\documentclass[10pt,twocolumn,letterpaper]{article}

\usepackage[pagenumbers]{cvpr} 

\usepackage{cuted}        
\usepackage{caption}
\usepackage{multirow}
\usepackage{colortbl}     
\usepackage{bm}
\usepackage{float}
\usepackage{placeins}
\usepackage{tikz}
\usetikzlibrary{arrows.meta,positioning,fit,calc,backgrounds,shapes.misc}

\newif\iffinal \finalfalse
\iffinal
  \newcommand{\todo}[1]{}
  \DeclareRobustCommand{\pending}{--\PackageWarning{legato}{Unresolved TBD (missing result) in the final build}}
  \newcommand{\lowseed}[1]{\textsuperscript{\ensuremath{\dagger}}}
  \newcommand{\notfinal}[1]{--}
  
\else
  \newcommand{\todo}[1]{{\color{red}\textbf{[TODO:} #1\textbf{]}}}
  \DeclareRobustCommand{\pending}{{\color{red}\textbf{TBD}}}               
  \newcommand{\lowseed}[1]{\textsuperscript{\color{BrickRed}\ensuremath{\dagger}}}  
  \newcommand{\notfinal}[1]{{\color{red}\textbf{?}}}                       
\fi

\newcommand{\ms}[2]{#1{\scriptsize$\,\pm\,$#2}}  
\newcommand{\mo}[1]{#1}                          
\newcommand{\best}[1]{\textbf{#1}}               
\newcommand{\nanguard}{\textsuperscript{\ensuremath{\ddagger}}}  

\makeatletter
\newcommand{\resultdef}[5]{%
  \expandafter\def\csname R@#1@#2@m\endcsname{#3}%
  \expandafter\def\csname R@#1@#2@s\endcsname{#4}%
  \expandafter\def\csname R@#1@#2@n\endcsname{#5}}
\newcommand{\res@low}[2]{\ifnum\csname R@#1@#2@n\endcsname<2 \lowseed{\csname R@#1@#2@n\endcsname}\fi}
\newcommand{\res@final}[3]{
  \ifcsname R@#1@#2@m\endcsname #3\res@low{#1}{#2}\else\pending\fi}
\newcommand{\resm}[2]{\res@final{#1}{#2}{\csname R@#1@#2@m\endcsname}}
\newcommand{\ress}[2]{\res@final{#1}{#2}{\csname R@#1@#2@m\endcsname%
  \expandafter\ifx\csname R@#1@#2@s\endcsname\@empty\else\ensuremath{\,\pm\,}\csname R@#1@#2@s\endcsname\fi}}
\newcommand{\resn}[2]{\ifcsname R@#1@#2@n\endcsname\csname R@#1@#2@n\endcsname\else\pending\fi}
\def\res@ok{ok}
\def\res@lowseed{lowseed}
\newcommand{\cmpdef}[4]{%
  \expandafter\def\csname C@#1@d\endcsname{#2}%
  \expandafter\def\csname C@#1@s\endcsname{#3}%
  \expandafter\def\csname C@#1@st\endcsname{#4}}
\newcommand{\cmp}[1]{\ifcsname C@#1@d\endcsname
  \expandafter\ifx\csname C@#1@st\endcsname\res@ok \csname C@#1@d\endcsname
  \else\expandafter\ifx\csname C@#1@st\endcsname\res@lowseed
    \csname C@#1@d\endcsname\lowseed{1}
  \else{\color{red}\csname C@#1@d\endcsname\textsuperscript{[\csname C@#1@st\endcsname]}}\fi\fi
  \else\pending\fi}
\newcommand{\cmps}[1]{\ifcsname C@#1@s\endcsname\csname C@#1@s\endcsname\else\pending\fi}
\newcommand{\valdef}[2]{\expandafter\def\csname V@#1\endcsname{#2}}
\newcommand{\val}[1]{\ifcsname V@#1\endcsname\csname V@#1\endcsname\else\pending\fi}
\makeatother
\IfFileExists{tables/results_macros.tex}{
\resultdef{abl/bird_C-bgsep}{lpips}{\ensuremath{+}0.002}{}{1}
\resultdef{abl/bird_C-bgsep}{mask_lpips}{\ensuremath{+}0.005}{}{1}
\resultdef{abl/bird_C-bgsep}{mask_psnr}{\ensuremath{+}0.08}{}{1}
\resultdef{abl/bird_C-bgsep}{mask_ssim}{\ensuremath{+}0.007}{}{1}
\resultdef{abl/bird_C-bgsep}{psnr}{\ensuremath{+}0.14}{}{1}
\resultdef{abl/bird_C-bgsep}{ssim}{\ensuremath{+}0.003}{}{1}
\resultdef{abl/bird_C-stack}{lpips}{\ensuremath{-}0.007}{0.000}{2}
\resultdef{abl/bird_C-stack}{mask_lpips}{\ensuremath{-}0.008}{0.000}{2}
\resultdef{abl/bird_C-stack}{mask_psnr}{\ensuremath{+}0.23}{0.04}{2}
\resultdef{abl/bird_C-stack}{mask_ssim}{\ensuremath{+}0.004}{0.002}{2}
\resultdef{abl/bird_C-stack}{psnr}{\ensuremath{+}0.44}{0.04}{2}
\resultdef{abl/bird_C-stack}{ssim}{\ensuremath{+}0.001}{0.000}{2}
\resultdef{abl/excavator_C-bgsep}{lpips}{\ensuremath{-}0.006}{}{1}
\resultdef{abl/excavator_C-bgsep}{mask_lpips}{\ensuremath{-}0.005}{}{1}
\resultdef{abl/excavator_C-bgsep}{mask_psnr}{\ensuremath{+}0.20}{}{1}
\resultdef{abl/excavator_C-bgsep}{mask_ssim}{\ensuremath{+}0.016}{}{1}
\resultdef{abl/excavator_C-bgsep}{psnr}{\ensuremath{+}0.49}{}{1}
\resultdef{abl/excavator_C-bgsep}{ssim}{\ensuremath{+}0.010}{}{1}
\resultdef{abl/excavator_C-stack}{lpips}{\ensuremath{-}0.006}{0.006}{2}
\resultdef{abl/excavator_C-stack}{mask_lpips}{\ensuremath{-}0.006}{0.006}{2}
\resultdef{abl/excavator_C-stack}{mask_psnr}{\ensuremath{-}0.12}{0.26}{2}
\resultdef{abl/excavator_C-stack}{mask_ssim}{\ensuremath{+}0.005}{0.005}{2}
\resultdef{abl/excavator_C-stack}{psnr}{\ensuremath{+}0.03}{0.38}{2}
\resultdef{abl/excavator_C-stack}{ssim}{\ensuremath{+}0.005}{0.002}{2}
\resultdef{abl/jeep_posefix_C-bgsep}{lpips}{\ensuremath{+}0.005}{}{1}
\resultdef{abl/jeep_posefix_C-bgsep}{mask_lpips}{\ensuremath{+}0.012}{}{1}
\resultdef{abl/jeep_posefix_C-bgsep}{mask_psnr}{\ensuremath{-}0.18}{}{1}
\resultdef{abl/jeep_posefix_C-bgsep}{mask_ssim}{\ensuremath{-}0.001}{}{1}
\resultdef{abl/jeep_posefix_C-bgsep}{psnr}{\ensuremath{-}0.03}{}{1}
\resultdef{abl/jeep_posefix_C-bgsep}{ssim}{\ensuremath{+}0.002}{}{1}
\resultdef{abl/sunflower_C-bgsep}{lpips}{\ensuremath{+}0.008}{}{1}
\resultdef{abl/sunflower_C-bgsep}{mask_lpips}{\ensuremath{+}0.023}{}{1}
\resultdef{abl/sunflower_C-bgsep}{mask_psnr}{\ensuremath{-}0.97}{}{1}
\resultdef{abl/sunflower_C-bgsep}{mask_ssim}{\ensuremath{-}0.019}{}{1}
\resultdef{abl/sunflower_C-bgsep}{psnr}{\ensuremath{-}0.54}{}{1}
\resultdef{abl/sunflower_C-bgsep}{ssim}{\ensuremath{-}0.002}{}{1}
\resultdef{abl/sunflower_C-stack}{lpips}{\ensuremath{-}0.002}{0.005}{2}
\resultdef{abl/sunflower_C-stack}{mask_lpips}{\ensuremath{+}0.004}{0.013}{2}
\resultdef{abl/sunflower_C-stack}{mask_psnr}{\ensuremath{-}0.51}{0.78}{2}
\resultdef{abl/sunflower_C-stack}{mask_ssim}{\ensuremath{-}0.011}{0.012}{2}
\resultdef{abl/sunflower_C-stack}{psnr}{\ensuremath{-}0.24}{0.45}{2}
\resultdef{abl/sunflower_C-stack}{ssim}{\ensuremath{-}0.002}{0.002}{2}
\resultdef{ablfill_b0f/excavator_C_bgsep_ctrl}{iter_ms_p50}{237}{}{1}
\resultdef{ablfill_b0f/excavator_C_bgsep_ctrl}{iter_ms_p95}{272}{}{1}
\resultdef{ablfill_b0f/excavator_C_bgsep_ctrl}{lpips}{0.075}{}{1}
\resultdef{ablfill_b0f/excavator_C_bgsep_ctrl}{mask_lpips}{0.105}{}{1}
\resultdef{ablfill_b0f/excavator_C_bgsep_ctrl}{mask_psnr}{26.89}{}{1}
\resultdef{ablfill_b0f/excavator_C_bgsep_ctrl}{mask_ssim}{0.808}{}{1}
\resultdef{ablfill_b0f/excavator_C_bgsep_ctrl}{mid_lpips}{0.087}{}{1}
\resultdef{ablfill_b0f/excavator_C_bgsep_ctrl}{mid_mask_lpips}{0.124}{}{1}
\resultdef{ablfill_b0f/excavator_C_bgsep_ctrl}{mid_mask_psnr}{25.79}{}{1}
\resultdef{ablfill_b0f/excavator_C_bgsep_ctrl}{mid_mask_ssim}{0.786}{}{1}
\resultdef{ablfill_b0f/excavator_C_bgsep_ctrl}{mid_psnr}{30.92}{}{1}
\resultdef{ablfill_b0f/excavator_C_bgsep_ctrl}{mid_ssim}{0.910}{}{1}
\resultdef{ablfill_b0f/excavator_C_bgsep_ctrl}{n_dynamic}{39008}{}{1}
\resultdef{ablfill_b0f/excavator_C_bgsep_ctrl}{n_static}{48807}{}{1}
\resultdef{ablfill_b0f/excavator_C_bgsep_ctrl}{psnr}{31.95}{}{1}
\resultdef{ablfill_b0f/excavator_C_bgsep_ctrl}{sensor_c_neg}{0.130}{}{1}
\resultdef{ablfill_b0f/excavator_C_bgsep_ctrl}{sensor_c_pos}{0.125}{}{1}
\resultdef{ablfill_b0f/excavator_C_bgsep_ctrl}{sensor_warp_max_dev}{0.251}{}{1}
\resultdef{ablfill_b0f/excavator_C_bgsep_ctrl}{ssim}{0.917}{}{1}
\resultdef{ablfill_b0f/excavator_C_bgsep_ctrl}{train_minutes}{102}{}{1}
\resultdef{appearance/bird_C_bases-evL1-drop10-cgrad}{iter_ms_p50}{91}{1}{3}
\resultdef{appearance/bird_C_bases-evL1-drop10-cgrad}{iter_ms_p95}{107}{3}{3}
\resultdef{appearance/bird_C_bases-evL1-drop10-cgrad}{lpips}{0.070}{0.002}{3}
\resultdef{appearance/bird_C_bases-evL1-drop10-cgrad}{mask_lpips}{0.152}{0.004}{3}
\resultdef{appearance/bird_C_bases-evL1-drop10-cgrad}{mask_psnr}{25.28}{0.10}{3}
\resultdef{appearance/bird_C_bases-evL1-drop10-cgrad}{mask_ssim}{0.740}{0.001}{3}
\resultdef{appearance/bird_C_bases-evL1-drop10-cgrad}{mid_lpips}{0.079}{0.002}{3}
\resultdef{appearance/bird_C_bases-evL1-drop10-cgrad}{mid_mask_lpips}{0.177}{0.004}{3}
\resultdef{appearance/bird_C_bases-evL1-drop10-cgrad}{mid_mask_psnr}{24.02}{0.15}{3}
\resultdef{appearance/bird_C_bases-evL1-drop10-cgrad}{mid_mask_ssim}{0.722}{0.001}{3}
\resultdef{appearance/bird_C_bases-evL1-drop10-cgrad}{mid_psnr}{30.88}{0.13}{3}
\resultdef{appearance/bird_C_bases-evL1-drop10-cgrad}{mid_ssim}{0.890}{0.000}{3}
\resultdef{appearance/bird_C_bases-evL1-drop10-cgrad}{n_dynamic}{39192}{7435}{3}
\resultdef{appearance/bird_C_bases-evL1-drop10-cgrad}{n_static}{86385}{17495}{3}
\resultdef{appearance/bird_C_bases-evL1-drop10-cgrad}{psnr}{31.85}{0.11}{3}
\resultdef{appearance/bird_C_bases-evL1-drop10-cgrad}{ssim}{0.894}{0.000}{3}
\resultdef{appearance/bird_C_bases-evL1-drop10-cgrad}{train_minutes}{41}{1}{3}
\resultdef{appearance/bird_C_bases-evL1-drop10-nH3}{iter_ms_p50}{119}{}{1}
\resultdef{appearance/bird_C_bases-evL1-drop10-nH3}{iter_ms_p95}{139}{}{1}
\resultdef{appearance/bird_C_bases-evL1-drop10-nH3}{lpips}{0.072}{}{1}
\resultdef{appearance/bird_C_bases-evL1-drop10-nH3}{mask_lpips}{0.156}{}{1}
\resultdef{appearance/bird_C_bases-evL1-drop10-nH3}{mask_psnr}{24.88}{}{1}
\resultdef{appearance/bird_C_bases-evL1-drop10-nH3}{mask_ssim}{0.735}{}{1}
\resultdef{appearance/bird_C_bases-evL1-drop10-nH3}{mid_lpips}{0.081}{}{1}
\resultdef{appearance/bird_C_bases-evL1-drop10-nH3}{mid_mask_lpips}{0.186}{}{1}
\resultdef{appearance/bird_C_bases-evL1-drop10-nH3}{mid_mask_psnr}{23.49}{}{1}
\resultdef{appearance/bird_C_bases-evL1-drop10-nH3}{mid_mask_ssim}{0.714}{}{1}
\resultdef{appearance/bird_C_bases-evL1-drop10-nH3}{mid_psnr}{30.17}{}{1}
\resultdef{appearance/bird_C_bases-evL1-drop10-nH3}{mid_ssim}{0.887}{}{1}
\resultdef{appearance/bird_C_bases-evL1-drop10-nH3}{n_dynamic}{33303}{}{1}
\resultdef{appearance/bird_C_bases-evL1-drop10-nH3}{n_static}{86703}{}{1}
\resultdef{appearance/bird_C_bases-evL1-drop10-nH3}{psnr}{31.22}{}{1}
\resultdef{appearance/bird_C_bases-evL1-drop10-nH3}{ssim}{0.892}{}{1}
\resultdef{appearance/bird_C_bases-evL1-drop10-nH3}{tides_auc_g2s}{0.572}{}{1}
\resultdef{appearance/bird_C_bases-evL1-drop10-nH3}{tides_auc_s2g}{0.899}{}{1}
\resultdef{appearance/bird_C_bases-evL1-drop10-nH3}{tides_f1}{0.599}{}{1}
\resultdef{appearance/bird_C_bases-evL1-drop10-nH3}{tides_f1_off}{0.584}{}{1}
\resultdef{appearance/bird_C_bases-evL1-drop10-nH3}{tides_f1_on}{0.613}{}{1}
\resultdef{appearance/bird_C_bases-evL1-drop10-nH3}{tides_lnn}{0.353}{}{1}
\resultdef{appearance/bird_C_bases-evL1-drop10-nH3}{tides_ratio}{0.50}{}{1}
\resultdef{appearance/bird_C_bases-evL1-drop10-nH3}{train_minutes}{53}{}{1}
\resultdef{appearance/bird_C_bases-evL1-drop10-nH3lr1e3}{iter_ms_p50}{120}{}{1}
\resultdef{appearance/bird_C_bases-evL1-drop10-nH3lr1e3}{iter_ms_p95}{140}{}{1}
\resultdef{appearance/bird_C_bases-evL1-drop10-nH3lr1e3}{lpips}{0.074}{}{1}
\resultdef{appearance/bird_C_bases-evL1-drop10-nH3lr1e3}{mask_lpips}{0.160}{}{1}
\resultdef{appearance/bird_C_bases-evL1-drop10-nH3lr1e3}{mask_psnr}{24.86}{}{1}
\resultdef{appearance/bird_C_bases-evL1-drop10-nH3lr1e3}{mask_ssim}{0.735}{}{1}
\resultdef{appearance/bird_C_bases-evL1-drop10-nH3lr1e3}{mid_lpips}{0.084}{}{1}
\resultdef{appearance/bird_C_bases-evL1-drop10-nH3lr1e3}{mid_mask_lpips}{0.189}{}{1}
\resultdef{appearance/bird_C_bases-evL1-drop10-nH3lr1e3}{mid_mask_psnr}{23.55}{}{1}
\resultdef{appearance/bird_C_bases-evL1-drop10-nH3lr1e3}{mid_mask_ssim}{0.717}{}{1}
\resultdef{appearance/bird_C_bases-evL1-drop10-nH3lr1e3}{mid_psnr}{30.21}{}{1}
\resultdef{appearance/bird_C_bases-evL1-drop10-nH3lr1e3}{mid_ssim}{0.887}{}{1}
\resultdef{appearance/bird_C_bases-evL1-drop10-nH3lr1e3}{n_dynamic}{36304}{}{1}
\resultdef{appearance/bird_C_bases-evL1-drop10-nH3lr1e3}{n_static}{87485}{}{1}
\resultdef{appearance/bird_C_bases-evL1-drop10-nH3lr1e3}{psnr}{31.22}{}{1}
\resultdef{appearance/bird_C_bases-evL1-drop10-nH3lr1e3}{ssim}{0.891}{}{1}
\resultdef{appearance/bird_C_bases-evL1-drop10-nH3lr1e3}{tides_auc_g2s}{0.564}{}{1}
\resultdef{appearance/bird_C_bases-evL1-drop10-nH3lr1e3}{tides_auc_s2g}{0.884}{}{1}
\resultdef{appearance/bird_C_bases-evL1-drop10-nH3lr1e3}{tides_f1}{0.601}{}{1}
\resultdef{appearance/bird_C_bases-evL1-drop10-nH3lr1e3}{tides_f1_off}{0.586}{}{1}
\resultdef{appearance/bird_C_bases-evL1-drop10-nH3lr1e3}{tides_f1_on}{0.617}{}{1}
\resultdef{appearance/bird_C_bases-evL1-drop10-nH3lr1e3}{tides_lnn}{0.360}{}{1}
\resultdef{appearance/bird_C_bases-evL1-drop10-nH3lr1e3}{tides_ratio}{0.48}{}{1}
\resultdef{appearance/bird_C_bases-evL1-drop10-nH3lr1e3}{train_minutes}{53}{}{1}
\resultdef{appearance/bird_C_bases-evL1-drop10-nH3lr25e5}{iter_ms_p50}{116}{0}{3}
\resultdef{appearance/bird_C_bases-evL1-drop10-nH3lr25e5}{iter_ms_p95}{134}{1}{3}
\resultdef{appearance/bird_C_bases-evL1-drop10-nH3lr25e5}{lpips}{0.072}{0.000}{3}
\resultdef{appearance/bird_C_bases-evL1-drop10-nH3lr25e5}{mask_lpips}{0.155}{0.003}{3}
\resultdef{appearance/bird_C_bases-evL1-drop10-nH3lr25e5}{mask_psnr}{25.04}{0.11}{3}
\resultdef{appearance/bird_C_bases-evL1-drop10-nH3lr25e5}{mask_ssim}{0.736}{0.001}{3}
\resultdef{appearance/bird_C_bases-evL1-drop10-nH3lr25e5}{mid_lpips}{0.081}{0.001}{3}
\resultdef{appearance/bird_C_bases-evL1-drop10-nH3lr25e5}{mid_mask_lpips}{0.183}{0.004}{3}
\resultdef{appearance/bird_C_bases-evL1-drop10-nH3lr25e5}{mid_mask_psnr}{23.75}{0.09}{3}
\resultdef{appearance/bird_C_bases-evL1-drop10-nH3lr25e5}{mid_mask_ssim}{0.718}{0.001}{3}
\resultdef{appearance/bird_C_bases-evL1-drop10-nH3lr25e5}{mid_psnr}{30.43}{0.03}{3}
\resultdef{appearance/bird_C_bases-evL1-drop10-nH3lr25e5}{mid_ssim}{0.888}{0.001}{3}
\resultdef{appearance/bird_C_bases-evL1-drop10-nH3lr25e5}{n_dynamic}{41354}{7984}{3}
\resultdef{appearance/bird_C_bases-evL1-drop10-nH3lr25e5}{n_static}{69181}{3012}{3}
\resultdef{appearance/bird_C_bases-evL1-drop10-nH3lr25e5}{psnr}{31.41}{0.02}{3}
\resultdef{appearance/bird_C_bases-evL1-drop10-nH3lr25e5}{ssim}{0.892}{0.000}{3}
\resultdef{appearance/bird_C_bases-evL1-drop10-nH3lr25e5}{tides_auc_g2s}{0.579}{0.007}{3}
\resultdef{appearance/bird_C_bases-evL1-drop10-nH3lr25e5}{tides_auc_s2g}{0.917}{0.002}{3}
\resultdef{appearance/bird_C_bases-evL1-drop10-nH3lr25e5}{tides_f1}{0.619}{0.007}{3}
\resultdef{appearance/bird_C_bases-evL1-drop10-nH3lr25e5}{tides_f1_off}{0.608}{0.008}{3}
\resultdef{appearance/bird_C_bases-evL1-drop10-nH3lr25e5}{tides_f1_on}{0.630}{0.007}{3}
\resultdef{appearance/bird_C_bases-evL1-drop10-nH3lr25e5}{tides_lnn}{0.335}{0.004}{3}
\resultdef{appearance/bird_C_bases-evL1-drop10-nH3lr25e5}{tides_ratio}{0.50}{0.02}{3}
\resultdef{appearance/bird_C_bases-evL1-drop10-nH3lr25e5}{train_minutes}{52}{0}{3}
\resultdef{appearance/bird_C_bases-evL1-drop10-shl}{iter_ms_p50}{106}{}{1}
\resultdef{appearance/bird_C_bases-evL1-drop10-shl}{iter_ms_p95}{125}{}{1}
\resultdef{appearance/bird_C_bases-evL1-drop10-shl}{lpips}{0.074}{}{1}
\resultdef{appearance/bird_C_bases-evL1-drop10-shl}{mask_lpips}{0.159}{}{1}
\resultdef{appearance/bird_C_bases-evL1-drop10-shl}{mask_psnr}{25.00}{}{1}
\resultdef{appearance/bird_C_bases-evL1-drop10-shl}{mask_ssim}{0.737}{}{1}
\resultdef{appearance/bird_C_bases-evL1-drop10-shl}{mid_lpips}{0.083}{}{1}
\resultdef{appearance/bird_C_bases-evL1-drop10-shl}{mid_mask_lpips}{0.184}{}{1}
\resultdef{appearance/bird_C_bases-evL1-drop10-shl}{mid_mask_psnr}{23.74}{}{1}
\resultdef{appearance/bird_C_bases-evL1-drop10-shl}{mid_mask_ssim}{0.719}{}{1}
\resultdef{appearance/bird_C_bases-evL1-drop10-shl}{mid_psnr}{30.35}{}{1}
\resultdef{appearance/bird_C_bases-evL1-drop10-shl}{mid_ssim}{0.888}{}{1}
\resultdef{appearance/bird_C_bases-evL1-drop10-shl}{n_dynamic}{44112}{}{1}
\resultdef{appearance/bird_C_bases-evL1-drop10-shl}{n_static}{82481}{}{1}
\resultdef{appearance/bird_C_bases-evL1-drop10-shl}{psnr}{31.34}{}{1}
\resultdef{appearance/bird_C_bases-evL1-drop10-shl}{ssim}{0.892}{}{1}
\resultdef{appearance/bird_C_bases-evL1-drop10-shl}{tides_auc_g2s}{0.581}{}{1}
\resultdef{appearance/bird_C_bases-evL1-drop10-shl}{tides_auc_s2g}{0.910}{}{1}
\resultdef{appearance/bird_C_bases-evL1-drop10-shl}{tides_f1}{0.607}{}{1}
\resultdef{appearance/bird_C_bases-evL1-drop10-shl}{tides_f1_off}{0.593}{}{1}
\resultdef{appearance/bird_C_bases-evL1-drop10-shl}{tides_f1_on}{0.622}{}{1}
\resultdef{appearance/bird_C_bases-evL1-drop10-shl}{tides_lnn}{0.341}{}{1}
\resultdef{appearance/bird_C_bases-evL1-drop10-shl}{tides_ratio}{0.54}{}{1}
\resultdef{appearance/bird_C_bases-evL1-drop10-shl}{train_minutes}{47}{}{1}
\resultdef{appearance/bird_C_bases-evL1-drop10-shlEG}{iter_ms_p50}{108}{2}{3}
\resultdef{appearance/bird_C_bases-evL1-drop10-shlEG}{iter_ms_p95}{126}{2}{3}
\resultdef{appearance/bird_C_bases-evL1-drop10-shlEG}{lpips}{0.073}{0.000}{3}
\resultdef{appearance/bird_C_bases-evL1-drop10-shlEG}{mask_lpips}{0.156}{0.000}{3}
\resultdef{appearance/bird_C_bases-evL1-drop10-shlEG}{mask_psnr}{25.06}{0.09}{3}
\resultdef{appearance/bird_C_bases-evL1-drop10-shlEG}{mask_ssim}{0.737}{0.001}{3}
\resultdef{appearance/bird_C_bases-evL1-drop10-shlEG}{mid_lpips}{0.082}{0.000}{3}
\resultdef{appearance/bird_C_bases-evL1-drop10-shlEG}{mid_mask_lpips}{0.183}{0.001}{3}
\resultdef{appearance/bird_C_bases-evL1-drop10-shlEG}{mid_mask_psnr}{23.73}{0.07}{3}
\resultdef{appearance/bird_C_bases-evL1-drop10-shlEG}{mid_mask_ssim}{0.719}{0.001}{3}
\resultdef{appearance/bird_C_bases-evL1-drop10-shlEG}{mid_psnr}{30.45}{0.07}{3}
\resultdef{appearance/bird_C_bases-evL1-drop10-shlEG}{mid_ssim}{0.888}{0.000}{3}
\resultdef{appearance/bird_C_bases-evL1-drop10-shlEG}{n_dynamic}{39173}{5912}{3}
\resultdef{appearance/bird_C_bases-evL1-drop10-shlEG}{n_static}{70291}{7363}{3}
\resultdef{appearance/bird_C_bases-evL1-drop10-shlEG}{psnr}{31.45}{0.04}{3}
\resultdef{appearance/bird_C_bases-evL1-drop10-shlEG}{ssim}{0.892}{0.000}{3}
\resultdef{appearance/bird_C_bases-evL1-drop10-shlEG}{tides_auc_g2s}{0.585}{0.003}{3}
\resultdef{appearance/bird_C_bases-evL1-drop10-shlEG}{tides_auc_s2g}{0.912}{0.004}{3}
\resultdef{appearance/bird_C_bases-evL1-drop10-shlEG}{tides_f1}{0.617}{0.013}{3}
\resultdef{appearance/bird_C_bases-evL1-drop10-shlEG}{tides_f1_off}{0.606}{0.015}{3}
\resultdef{appearance/bird_C_bases-evL1-drop10-shlEG}{tides_f1_on}{0.627}{0.010}{3}
\resultdef{appearance/bird_C_bases-evL1-drop10-shlEG}{tides_lnn}{0.337}{0.005}{3}
\resultdef{appearance/bird_C_bases-evL1-drop10-shlEG}{tides_ratio}{0.54}{0.02}{3}
\resultdef{appearance/bird_C_bases-evL1-drop10-shlEG}{train_minutes}{48}{1}{3}
\resultdef{appearance/bird_C_bases-evhuber-nH3lr25e5}{iter_ms_p50}{109}{}{1}
\resultdef{appearance/bird_C_bases-evhuber-nH3lr25e5}{iter_ms_p95}{126}{}{1}
\resultdef{appearance/bird_C_bases-evhuber-nH3lr25e5}{lpips}{0.061}{}{1}
\resultdef{appearance/bird_C_bases-evhuber-nH3lr25e5}{mask_lpips}{0.135}{}{1}
\resultdef{appearance/bird_C_bases-evhuber-nH3lr25e5}{mask_psnr}{26.07}{}{1}
\resultdef{appearance/bird_C_bases-evhuber-nH3lr25e5}{mask_ssim}{0.742}{}{1}
\resultdef{appearance/bird_C_bases-evhuber-nH3lr25e5}{mid_lpips}{0.071}{}{1}
\resultdef{appearance/bird_C_bases-evhuber-nH3lr25e5}{mid_mask_lpips}{0.170}{}{1}
\resultdef{appearance/bird_C_bases-evhuber-nH3lr25e5}{mid_mask_psnr}{24.68}{}{1}
\resultdef{appearance/bird_C_bases-evhuber-nH3lr25e5}{mid_mask_ssim}{0.719}{}{1}
\resultdef{appearance/bird_C_bases-evhuber-nH3lr25e5}{mid_psnr}{31.51}{}{1}
\resultdef{appearance/bird_C_bases-evhuber-nH3lr25e5}{mid_ssim}{0.891}{}{1}
\resultdef{appearance/bird_C_bases-evhuber-nH3lr25e5}{n_dynamic}{39996}{}{1}
\resultdef{appearance/bird_C_bases-evhuber-nH3lr25e5}{n_static}{67245}{}{1}
\resultdef{appearance/bird_C_bases-evhuber-nH3lr25e5}{psnr}{32.61}{}{1}
\resultdef{appearance/bird_C_bases-evhuber-nH3lr25e5}{ssim}{0.896}{}{1}
\resultdef{appearance/bird_C_bases-evhuber-nH3lr25e5}{train_minutes}{49}{}{1}
\resultdef{appearance/bird_C_bases-evhuber-sh0}{iter_ms_p50}{97}{}{1}
\resultdef{appearance/bird_C_bases-evhuber-sh0}{iter_ms_p95}{118}{}{1}
\resultdef{appearance/bird_C_bases-evhuber-sh0}{lpips}{0.066}{}{1}
\resultdef{appearance/bird_C_bases-evhuber-sh0}{mask_lpips}{0.146}{}{1}
\resultdef{appearance/bird_C_bases-evhuber-sh0}{mask_psnr}{25.63}{}{1}
\resultdef{appearance/bird_C_bases-evhuber-sh0}{mask_ssim}{0.739}{}{1}
\resultdef{appearance/bird_C_bases-evhuber-sh0}{mid_lpips}{0.077}{}{1}
\resultdef{appearance/bird_C_bases-evhuber-sh0}{mid_mask_lpips}{0.173}{}{1}
\resultdef{appearance/bird_C_bases-evhuber-sh0}{mid_mask_psnr}{24.65}{}{1}
\resultdef{appearance/bird_C_bases-evhuber-sh0}{mid_mask_ssim}{0.723}{}{1}
\resultdef{appearance/bird_C_bases-evhuber-sh0}{mid_psnr}{31.25}{}{1}
\resultdef{appearance/bird_C_bases-evhuber-sh0}{mid_ssim}{0.890}{}{1}
\resultdef{appearance/bird_C_bases-evhuber-sh0}{n_dynamic}{46143}{}{1}
\resultdef{appearance/bird_C_bases-evhuber-sh0}{n_static}{107570}{}{1}
\resultdef{appearance/bird_C_bases-evhuber-sh0}{psnr}{32.11}{}{1}
\resultdef{appearance/bird_C_bases-evhuber-sh0}{ssim}{0.894}{}{1}
\resultdef{appearance/bird_C_bases-evhuber-sh0}{train_minutes}{44}{}{1}
\resultdef{appearance/bird_C_bases-evhuber-shlEG}{iter_ms_p50}{102}{}{1}
\resultdef{appearance/bird_C_bases-evhuber-shlEG}{iter_ms_p95}{119}{}{1}
\resultdef{appearance/bird_C_bases-evhuber-shlEG}{lpips}{0.061}{}{1}
\resultdef{appearance/bird_C_bases-evhuber-shlEG}{mask_lpips}{0.135}{}{1}
\resultdef{appearance/bird_C_bases-evhuber-shlEG}{mask_psnr}{26.23}{}{1}
\resultdef{appearance/bird_C_bases-evhuber-shlEG}{mask_ssim}{0.744}{}{1}
\resultdef{appearance/bird_C_bases-evhuber-shlEG}{mid_lpips}{0.070}{}{1}
\resultdef{appearance/bird_C_bases-evhuber-shlEG}{mid_mask_lpips}{0.162}{}{1}
\resultdef{appearance/bird_C_bases-evhuber-shlEG}{mid_mask_psnr}{25.14}{}{1}
\resultdef{appearance/bird_C_bases-evhuber-shlEG}{mid_mask_ssim}{0.727}{}{1}
\resultdef{appearance/bird_C_bases-evhuber-shlEG}{mid_psnr}{31.77}{}{1}
\resultdef{appearance/bird_C_bases-evhuber-shlEG}{mid_ssim}{0.892}{}{1}
\resultdef{appearance/bird_C_bases-evhuber-shlEG}{n_dynamic}{37811}{}{1}
\resultdef{appearance/bird_C_bases-evhuber-shlEG}{n_static}{64149}{}{1}
\resultdef{appearance/bird_C_bases-evhuber-shlEG}{psnr}{32.64}{}{1}
\resultdef{appearance/bird_C_bases-evhuber-shlEG}{ssim}{0.896}{}{1}
\resultdef{appearance/bird_C_bases-evhuber-shlEG}{train_minutes}{45}{}{1}
\resultdef{appearance/excavator_C_bases-evL1-drop10}{iter_ms_p50}{179}{71}{3}
\resultdef{appearance/excavator_C_bases-evL1-drop10}{iter_ms_p95}{328}{189}{3}
\resultdef{appearance/excavator_C_bases-evL1-drop10}{lpips}{0.104}{0.004}{3}
\resultdef{appearance/excavator_C_bases-evL1-drop10}{mask_lpips}{0.153}{0.005}{3}
\resultdef{appearance/excavator_C_bases-evL1-drop10}{mask_psnr}{25.66}{0.10}{3}
\resultdef{appearance/excavator_C_bases-evL1-drop10}{mask_ssim}{0.780}{0.001}{3}
\resultdef{appearance/excavator_C_bases-evL1-drop10}{mid_lpips}{0.118}{0.004}{3}
\resultdef{appearance/excavator_C_bases-evL1-drop10}{mid_mask_lpips}{0.177}{0.004}{3}
\resultdef{appearance/excavator_C_bases-evL1-drop10}{mid_mask_psnr}{24.38}{0.07}{3}
\resultdef{appearance/excavator_C_bases-evL1-drop10}{mid_mask_ssim}{0.757}{0.003}{3}
\resultdef{appearance/excavator_C_bases-evL1-drop10}{mid_psnr}{29.39}{0.12}{3}
\resultdef{appearance/excavator_C_bases-evL1-drop10}{mid_ssim}{0.899}{0.002}{3}
\resultdef{appearance/excavator_C_bases-evL1-drop10}{n_dynamic}{34522}{4384}{3}
\resultdef{appearance/excavator_C_bases-evL1-drop10}{n_static}{53889}{5781}{3}
\resultdef{appearance/excavator_C_bases-evL1-drop10}{psnr}{30.49}{0.17}{3}
\resultdef{appearance/excavator_C_bases-evL1-drop10}{ssim}{0.906}{0.002}{3}
\resultdef{appearance/excavator_C_bases-evL1-drop10}{tides_auc_g2s}{0.555}{0.007}{3}
\resultdef{appearance/excavator_C_bases-evL1-drop10}{tides_auc_s2g}{0.835}{0.031}{3}
\resultdef{appearance/excavator_C_bases-evL1-drop10}{tides_f1}{0.581}{0.017}{3}
\resultdef{appearance/excavator_C_bases-evL1-drop10}{tides_f1_off}{0.580}{0.014}{3}
\resultdef{appearance/excavator_C_bases-evL1-drop10}{tides_f1_on}{0.582}{0.023}{3}
\resultdef{appearance/excavator_C_bases-evL1-drop10}{tides_lnn}{0.403}{0.018}{3}
\resultdef{appearance/excavator_C_bases-evL1-drop10}{tides_ratio}{0.49}{0.02}{3}
\resultdef{appearance/excavator_C_bases-evL1-drop10}{train_minutes}{95}{45}{3}
\resultdef{appearance/excavator_C_bases-evL1-drop10-cgrad}{iter_ms_p50}{92}{1}{3}
\resultdef{appearance/excavator_C_bases-evL1-drop10-cgrad}{iter_ms_p95}{108}{1}{3}
\resultdef{appearance/excavator_C_bases-evL1-drop10-cgrad}{lpips}{0.097}{0.002}{3}
\resultdef{appearance/excavator_C_bases-evL1-drop10-cgrad}{mask_lpips}{0.142}{0.005}{3}
\resultdef{appearance/excavator_C_bases-evL1-drop10-cgrad}{mask_psnr}{26.00}{0.21}{3}
\resultdef{appearance/excavator_C_bases-evL1-drop10-cgrad}{mask_ssim}{0.789}{0.005}{3}
\resultdef{appearance/excavator_C_bases-evL1-drop10-cgrad}{mid_lpips}{0.112}{0.004}{3}
\resultdef{appearance/excavator_C_bases-evL1-drop10-cgrad}{mid_mask_lpips}{0.169}{0.008}{3}
\resultdef{appearance/excavator_C_bases-evL1-drop10-cgrad}{mid_mask_psnr}{24.56}{0.43}{3}
\resultdef{appearance/excavator_C_bases-evL1-drop10-cgrad}{mid_mask_ssim}{0.765}{0.007}{3}
\resultdef{appearance/excavator_C_bases-evL1-drop10-cgrad}{mid_psnr}{29.70}{0.38}{3}
\resultdef{appearance/excavator_C_bases-evL1-drop10-cgrad}{mid_ssim}{0.903}{0.002}{3}
\resultdef{appearance/excavator_C_bases-evL1-drop10-cgrad}{n_dynamic}{33182}{305}{3}
\resultdef{appearance/excavator_C_bases-evL1-drop10-cgrad}{n_static}{47574}{1637}{3}
\resultdef{appearance/excavator_C_bases-evL1-drop10-cgrad}{psnr}{30.94}{0.19}{3}
\resultdef{appearance/excavator_C_bases-evL1-drop10-cgrad}{ssim}{0.911}{0.001}{3}
\resultdef{appearance/excavator_C_bases-evL1-drop10-cgrad}{train_minutes}{41}{0}{3}
\resultdef{appearance/excavator_C_bases-evL1-drop10-nH3}{iter_ms_p50}{215}{139}{2}
\resultdef{appearance/excavator_C_bases-evL1-drop10-nH3}{iter_ms_p95}{332}{280}{2}
\resultdef{appearance/excavator_C_bases-evL1-drop10-nH3}{lpips}{0.102}{0.001}{2}
\resultdef{appearance/excavator_C_bases-evL1-drop10-nH3}{mask_lpips}{0.150}{0.000}{2}
\resultdef{appearance/excavator_C_bases-evL1-drop10-nH3}{mask_psnr}{25.72}{0.01}{2}
\resultdef{appearance/excavator_C_bases-evL1-drop10-nH3}{mask_ssim}{0.781}{0.004}{2}
\resultdef{appearance/excavator_C_bases-evL1-drop10-nH3}{mid_lpips}{0.116}{0.003}{2}
\resultdef{appearance/excavator_C_bases-evL1-drop10-nH3}{mid_mask_lpips}{0.175}{0.003}{2}
\resultdef{appearance/excavator_C_bases-evL1-drop10-nH3}{mid_mask_psnr}{24.46}{0.09}{2}
\resultdef{appearance/excavator_C_bases-evL1-drop10-nH3}{mid_mask_ssim}{0.757}{0.007}{2}
\resultdef{appearance/excavator_C_bases-evL1-drop10-nH3}{mid_psnr}{29.44}{0.13}{2}
\resultdef{appearance/excavator_C_bases-evL1-drop10-nH3}{mid_ssim}{0.899}{0.005}{2}
\resultdef{appearance/excavator_C_bases-evL1-drop10-nH3}{n_dynamic}{39082}{10251}{2}
\resultdef{appearance/excavator_C_bases-evL1-drop10-nH3}{n_static}{52293}{13865}{2}
\resultdef{appearance/excavator_C_bases-evL1-drop10-nH3}{psnr}{30.53}{0.03}{2}
\resultdef{appearance/excavator_C_bases-evL1-drop10-nH3}{ssim}{0.906}{0.004}{2}
\resultdef{appearance/excavator_C_bases-evL1-drop10-nH3}{tides_auc_g2s}{0.546}{0.008}{2}
\resultdef{appearance/excavator_C_bases-evL1-drop10-nH3}{tides_auc_s2g}{0.830}{0.033}{2}
\resultdef{appearance/excavator_C_bases-evL1-drop10-nH3}{tides_f1}{0.561}{0.007}{2}
\resultdef{appearance/excavator_C_bases-evL1-drop10-nH3}{tides_f1_off}{0.566}{0.008}{2}
\resultdef{appearance/excavator_C_bases-evL1-drop10-nH3}{tides_f1_on}{0.557}{0.005}{2}
\resultdef{appearance/excavator_C_bases-evL1-drop10-nH3}{tides_lnn}{0.408}{0.015}{2}
\resultdef{appearance/excavator_C_bases-evL1-drop10-nH3}{tides_ratio}{0.51}{0.03}{2}
\resultdef{appearance/excavator_C_bases-evL1-drop10-nH3}{train_minutes}{100}{68}{2}
\resultdef{appearance/excavator_C_bases-evL1-drop10-nH3lr25e5}{iter_ms_p50}{116}{0}{3}
\resultdef{appearance/excavator_C_bases-evL1-drop10-nH3lr25e5}{iter_ms_p95}{131}{0}{3}
\resultdef{appearance/excavator_C_bases-evL1-drop10-nH3lr25e5}{lpips}{0.104}{0.001}{3}
\resultdef{appearance/excavator_C_bases-evL1-drop10-nH3lr25e5}{mask_lpips}{0.153}{0.001}{3}
\resultdef{appearance/excavator_C_bases-evL1-drop10-nH3lr25e5}{mask_psnr}{25.64}{0.05}{3}
\resultdef{appearance/excavator_C_bases-evL1-drop10-nH3lr25e5}{mask_ssim}{0.780}{0.001}{3}
\resultdef{appearance/excavator_C_bases-evL1-drop10-nH3lr25e5}{mid_lpips}{0.118}{0.002}{3}
\resultdef{appearance/excavator_C_bases-evL1-drop10-nH3lr25e5}{mid_mask_lpips}{0.178}{0.003}{3}
\resultdef{appearance/excavator_C_bases-evL1-drop10-nH3lr25e5}{mid_mask_psnr}{24.45}{0.11}{3}
\resultdef{appearance/excavator_C_bases-evL1-drop10-nH3lr25e5}{mid_mask_ssim}{0.757}{0.001}{3}
\resultdef{appearance/excavator_C_bases-evL1-drop10-nH3lr25e5}{mid_psnr}{29.48}{0.09}{3}
\resultdef{appearance/excavator_C_bases-evL1-drop10-nH3lr25e5}{mid_ssim}{0.899}{0.001}{3}
\resultdef{appearance/excavator_C_bases-evL1-drop10-nH3lr25e5}{n_dynamic}{37244}{4877}{3}
\resultdef{appearance/excavator_C_bases-evL1-drop10-nH3lr25e5}{n_static}{51029}{6829}{3}
\resultdef{appearance/excavator_C_bases-evL1-drop10-nH3lr25e5}{psnr}{30.52}{0.02}{3}
\resultdef{appearance/excavator_C_bases-evL1-drop10-nH3lr25e5}{ssim}{0.906}{0.001}{3}
\resultdef{appearance/excavator_C_bases-evL1-drop10-nH3lr25e5}{tides_auc_g2s}{0.553}{0.008}{3}
\resultdef{appearance/excavator_C_bases-evL1-drop10-nH3lr25e5}{tides_auc_s2g}{0.829}{0.032}{3}
\resultdef{appearance/excavator_C_bases-evL1-drop10-nH3lr25e5}{tides_f1}{0.571}{0.018}{3}
\resultdef{appearance/excavator_C_bases-evL1-drop10-nH3lr25e5}{tides_f1_off}{0.570}{0.014}{3}
\resultdef{appearance/excavator_C_bases-evL1-drop10-nH3lr25e5}{tides_f1_on}{0.571}{0.022}{3}
\resultdef{appearance/excavator_C_bases-evL1-drop10-nH3lr25e5}{tides_lnn}{0.405}{0.022}{3}
\resultdef{appearance/excavator_C_bases-evL1-drop10-nH3lr25e5}{tides_ratio}{0.50}{0.02}{3}
\resultdef{appearance/excavator_C_bases-evL1-drop10-nH3lr25e5}{train_minutes}{51}{0}{3}
\resultdef{appearance/excavator_C_bases-evL1-drop10-nH3lr25e5noEG}{iter_ms_p50}{113}{}{1}
\resultdef{appearance/excavator_C_bases-evL1-drop10-nH3lr25e5noEG}{iter_ms_p95}{129}{}{1}
\resultdef{appearance/excavator_C_bases-evL1-drop10-nH3lr25e5noEG}{lpips}{0.103}{}{1}
\resultdef{appearance/excavator_C_bases-evL1-drop10-nH3lr25e5noEG}{mask_lpips}{0.150}{}{1}
\resultdef{appearance/excavator_C_bases-evL1-drop10-nH3lr25e5noEG}{mask_psnr}{25.90}{}{1}
\resultdef{appearance/excavator_C_bases-evL1-drop10-nH3lr25e5noEG}{mask_ssim}{0.784}{}{1}
\resultdef{appearance/excavator_C_bases-evL1-drop10-nH3lr25e5noEG}{mid_lpips}{0.118}{}{1}
\resultdef{appearance/excavator_C_bases-evL1-drop10-nH3lr25e5noEG}{mid_mask_lpips}{0.174}{}{1}
\resultdef{appearance/excavator_C_bases-evL1-drop10-nH3lr25e5noEG}{mid_mask_psnr}{24.54}{}{1}
\resultdef{appearance/excavator_C_bases-evL1-drop10-nH3lr25e5noEG}{mid_mask_ssim}{0.760}{}{1}
\resultdef{appearance/excavator_C_bases-evL1-drop10-nH3lr25e5noEG}{mid_psnr}{29.45}{}{1}
\resultdef{appearance/excavator_C_bases-evL1-drop10-nH3lr25e5noEG}{mid_ssim}{0.898}{}{1}
\resultdef{appearance/excavator_C_bases-evL1-drop10-nH3lr25e5noEG}{n_dynamic}{37849}{}{1}
\resultdef{appearance/excavator_C_bases-evL1-drop10-nH3lr25e5noEG}{n_static}{50735}{}{1}
\resultdef{appearance/excavator_C_bases-evL1-drop10-nH3lr25e5noEG}{psnr}{30.61}{}{1}
\resultdef{appearance/excavator_C_bases-evL1-drop10-nH3lr25e5noEG}{ssim}{0.906}{}{1}
\resultdef{appearance/excavator_C_bases-evL1-drop10-nH3lr25e5noEG}{tides_auc_g2s}{0.544}{}{1}
\resultdef{appearance/excavator_C_bases-evL1-drop10-nH3lr25e5noEG}{tides_auc_s2g}{0.829}{}{1}
\resultdef{appearance/excavator_C_bases-evL1-drop10-nH3lr25e5noEG}{tides_f1}{0.571}{}{1}
\resultdef{appearance/excavator_C_bases-evL1-drop10-nH3lr25e5noEG}{tides_f1_off}{0.566}{}{1}
\resultdef{appearance/excavator_C_bases-evL1-drop10-nH3lr25e5noEG}{tides_f1_on}{0.575}{}{1}
\resultdef{appearance/excavator_C_bases-evL1-drop10-nH3lr25e5noEG}{tides_lnn}{0.410}{}{1}
\resultdef{appearance/excavator_C_bases-evL1-drop10-nH3lr25e5noEG}{tides_ratio}{0.49}{}{1}
\resultdef{appearance/excavator_C_bases-evL1-drop10-nH3lr25e5noEG}{train_minutes}{50}{}{1}
\resultdef{appearance/excavator_C_bases-evL1-drop10-nH3lr25e5w}{iter_ms_p50}{114}{}{1}
\resultdef{appearance/excavator_C_bases-evL1-drop10-nH3lr25e5w}{iter_ms_p95}{130}{}{1}
\resultdef{appearance/excavator_C_bases-evL1-drop10-nH3lr25e5w}{lpips}{0.102}{}{1}
\resultdef{appearance/excavator_C_bases-evL1-drop10-nH3lr25e5w}{mask_lpips}{0.151}{}{1}
\resultdef{appearance/excavator_C_bases-evL1-drop10-nH3lr25e5w}{mask_psnr}{25.86}{}{1}
\resultdef{appearance/excavator_C_bases-evL1-drop10-nH3lr25e5w}{mask_ssim}{0.785}{}{1}
\resultdef{appearance/excavator_C_bases-evL1-drop10-nH3lr25e5w}{mid_lpips}{0.116}{}{1}
\resultdef{appearance/excavator_C_bases-evL1-drop10-nH3lr25e5w}{mid_mask_lpips}{0.177}{}{1}
\resultdef{appearance/excavator_C_bases-evL1-drop10-nH3lr25e5w}{mid_mask_psnr}{24.56}{}{1}
\resultdef{appearance/excavator_C_bases-evL1-drop10-nH3lr25e5w}{mid_mask_ssim}{0.762}{}{1}
\resultdef{appearance/excavator_C_bases-evL1-drop10-nH3lr25e5w}{mid_psnr}{29.51}{}{1}
\resultdef{appearance/excavator_C_bases-evL1-drop10-nH3lr25e5w}{mid_ssim}{0.900}{}{1}
\resultdef{appearance/excavator_C_bases-evL1-drop10-nH3lr25e5w}{n_dynamic}{34333}{}{1}
\resultdef{appearance/excavator_C_bases-evL1-drop10-nH3lr25e5w}{n_static}{54754}{}{1}
\resultdef{appearance/excavator_C_bases-evL1-drop10-nH3lr25e5w}{psnr}{30.66}{}{1}
\resultdef{appearance/excavator_C_bases-evL1-drop10-nH3lr25e5w}{ssim}{0.907}{}{1}
\resultdef{appearance/excavator_C_bases-evL1-drop10-nH3lr25e5w}{tides_auc_g2s}{0.555}{}{1}
\resultdef{appearance/excavator_C_bases-evL1-drop10-nH3lr25e5w}{tides_auc_s2g}{0.849}{}{1}
\resultdef{appearance/excavator_C_bases-evL1-drop10-nH3lr25e5w}{tides_f1}{0.581}{}{1}
\resultdef{appearance/excavator_C_bases-evL1-drop10-nH3lr25e5w}{tides_f1_off}{0.587}{}{1}
\resultdef{appearance/excavator_C_bases-evL1-drop10-nH3lr25e5w}{tides_f1_on}{0.575}{}{1}
\resultdef{appearance/excavator_C_bases-evL1-drop10-nH3lr25e5w}{tides_lnn}{0.393}{}{1}
\resultdef{appearance/excavator_C_bases-evL1-drop10-nH3lr25e5w}{tides_ratio}{0.49}{}{1}
\resultdef{appearance/excavator_C_bases-evL1-drop10-nH3lr25e5w}{train_minutes}{51}{}{1}
\resultdef{appearance/excavator_C_bases-evL1-drop10-shl}{iter_ms_p50}{106}{}{1}
\resultdef{appearance/excavator_C_bases-evL1-drop10-shl}{iter_ms_p95}{122}{}{1}
\resultdef{appearance/excavator_C_bases-evL1-drop10-shl}{lpips}{0.103}{}{1}
\resultdef{appearance/excavator_C_bases-evL1-drop10-shl}{mask_lpips}{0.153}{}{1}
\resultdef{appearance/excavator_C_bases-evL1-drop10-shl}{mask_psnr}{25.58}{}{1}
\resultdef{appearance/excavator_C_bases-evL1-drop10-shl}{mask_ssim}{0.775}{}{1}
\resultdef{appearance/excavator_C_bases-evL1-drop10-shl}{mid_lpips}{0.118}{}{1}
\resultdef{appearance/excavator_C_bases-evL1-drop10-shl}{mid_mask_lpips}{0.180}{}{1}
\resultdef{appearance/excavator_C_bases-evL1-drop10-shl}{mid_mask_psnr}{24.20}{}{1}
\resultdef{appearance/excavator_C_bases-evL1-drop10-shl}{mid_mask_ssim}{0.749}{}{1}
\resultdef{appearance/excavator_C_bases-evL1-drop10-shl}{mid_psnr}{29.27}{}{1}
\resultdef{appearance/excavator_C_bases-evL1-drop10-shl}{mid_ssim}{0.896}{}{1}
\resultdef{appearance/excavator_C_bases-evL1-drop10-shl}{n_dynamic}{42474}{}{1}
\resultdef{appearance/excavator_C_bases-evL1-drop10-shl}{n_static}{43078}{}{1}
\resultdef{appearance/excavator_C_bases-evL1-drop10-shl}{psnr}{30.42}{}{1}
\resultdef{appearance/excavator_C_bases-evL1-drop10-shl}{ssim}{0.904}{}{1}
\resultdef{appearance/excavator_C_bases-evL1-drop10-shl}{tides_auc_g2s}{0.558}{}{1}
\resultdef{appearance/excavator_C_bases-evL1-drop10-shl}{tides_auc_s2g}{0.853}{}{1}
\resultdef{appearance/excavator_C_bases-evL1-drop10-shl}{tides_f1}{0.584}{}{1}
\resultdef{appearance/excavator_C_bases-evL1-drop10-shl}{tides_f1_off}{0.584}{}{1}
\resultdef{appearance/excavator_C_bases-evL1-drop10-shl}{tides_f1_on}{0.583}{}{1}
\resultdef{appearance/excavator_C_bases-evL1-drop10-shl}{tides_lnn}{0.390}{}{1}
\resultdef{appearance/excavator_C_bases-evL1-drop10-shl}{tides_ratio}{0.48}{}{1}
\resultdef{appearance/excavator_C_bases-evL1-drop10-shl}{train_minutes}{47}{}{1}
\resultdef{appearance/excavator_C_bases-evL1-drop10-shlEG}{iter_ms_p50}{258}{168}{3}
\resultdef{appearance/excavator_C_bases-evL1-drop10-shlEG}{iter_ms_p95}{405}{365}{3}
\resultdef{appearance/excavator_C_bases-evL1-drop10-shlEG}{lpips}{0.105}{0.003}{3}
\resultdef{appearance/excavator_C_bases-evL1-drop10-shlEG}{mask_lpips}{0.155}{0.004}{3}
\resultdef{appearance/excavator_C_bases-evL1-drop10-shlEG}{mask_psnr}{25.59}{0.08}{3}
\resultdef{appearance/excavator_C_bases-evL1-drop10-shlEG}{mask_ssim}{0.779}{0.002}{3}
\resultdef{appearance/excavator_C_bases-evL1-drop10-shlEG}{mid_lpips}{0.120}{0.004}{3}
\resultdef{appearance/excavator_C_bases-evL1-drop10-shlEG}{mid_mask_lpips}{0.181}{0.003}{3}
\resultdef{appearance/excavator_C_bases-evL1-drop10-shlEG}{mid_mask_psnr}{24.25}{0.00}{3}
\resultdef{appearance/excavator_C_bases-evL1-drop10-shlEG}{mid_mask_ssim}{0.755}{0.001}{3}
\resultdef{appearance/excavator_C_bases-evL1-drop10-shlEG}{mid_psnr}{29.27}{0.11}{3}
\resultdef{appearance/excavator_C_bases-evL1-drop10-shlEG}{mid_ssim}{0.897}{0.002}{3}
\resultdef{appearance/excavator_C_bases-evL1-drop10-shlEG}{n_dynamic}{38504}{1943}{3}
\resultdef{appearance/excavator_C_bases-evL1-drop10-shlEG}{n_static}{48785}{2058}{3}
\resultdef{appearance/excavator_C_bases-evL1-drop10-shlEG}{psnr}{30.44}{0.14}{3}
\resultdef{appearance/excavator_C_bases-evL1-drop10-shlEG}{ssim}{0.905}{0.002}{3}
\resultdef{appearance/excavator_C_bases-evL1-drop10-shlEG}{tides_auc_g2s}{0.553}{0.005}{3}
\resultdef{appearance/excavator_C_bases-evL1-drop10-shlEG}{tides_auc_s2g}{0.837}{0.009}{3}
\resultdef{appearance/excavator_C_bases-evL1-drop10-shlEG}{tides_f1}{0.578}{0.010}{3}
\resultdef{appearance/excavator_C_bases-evL1-drop10-shlEG}{tides_f1_off}{0.579}{0.007}{3}
\resultdef{appearance/excavator_C_bases-evL1-drop10-shlEG}{tides_f1_on}{0.577}{0.012}{3}
\resultdef{appearance/excavator_C_bases-evL1-drop10-shlEG}{tides_lnn}{0.400}{0.007}{3}
\resultdef{appearance/excavator_C_bases-evL1-drop10-shlEG}{tides_ratio}{0.49}{0.01}{3}
\resultdef{appearance/excavator_C_bases-evL1-drop10-shlEG}{train_minutes}{119}{82}{3}
\resultdef{appearance/jeep_C_bases-evL1-drop10}{iter_ms_p50}{105}{1}{3}
\resultdef{appearance/jeep_C_bases-evL1-drop10}{iter_ms_p95}{162}{5}{3}
\resultdef{appearance/jeep_C_bases-evL1-drop10}{lpips}{0.084}{0.001}{3}
\resultdef{appearance/jeep_C_bases-evL1-drop10}{mask_lpips}{0.205}{0.004}{3}
\resultdef{appearance/jeep_C_bases-evL1-drop10}{mask_psnr}{23.35}{0.14}{3}
\resultdef{appearance/jeep_C_bases-evL1-drop10}{mask_ssim}{0.670}{0.003}{3}
\resultdef{appearance/jeep_C_bases-evL1-drop10}{mid_lpips}{0.088}{0.002}{3}
\resultdef{appearance/jeep_C_bases-evL1-drop10}{mid_mask_lpips}{0.215}{0.003}{3}
\resultdef{appearance/jeep_C_bases-evL1-drop10}{mid_mask_psnr}{22.85}{0.15}{3}
\resultdef{appearance/jeep_C_bases-evL1-drop10}{mid_mask_ssim}{0.655}{0.003}{3}
\resultdef{appearance/jeep_C_bases-evL1-drop10}{mid_psnr}{28.50}{0.06}{3}
\resultdef{appearance/jeep_C_bases-evL1-drop10}{mid_ssim}{0.859}{0.001}{3}
\resultdef{appearance/jeep_C_bases-evL1-drop10}{n_dynamic}{75682}{4161}{3}
\resultdef{appearance/jeep_C_bases-evL1-drop10}{n_static}{85480}{1360}{3}
\resultdef{appearance/jeep_C_bases-evL1-drop10}{psnr}{28.92}{0.04}{3}
\resultdef{appearance/jeep_C_bases-evL1-drop10}{ssim}{0.863}{0.000}{3}
\resultdef{appearance/jeep_C_bases-evL1-drop10}{tides_auc_g2s}{0.582}{0.007}{3}
\resultdef{appearance/jeep_C_bases-evL1-drop10}{tides_auc_s2g}{0.857}{0.013}{3}
\resultdef{appearance/jeep_C_bases-evL1-drop10}{tides_f1}{0.541}{0.017}{3}
\resultdef{appearance/jeep_C_bases-evL1-drop10}{tides_f1_off}{0.534}{0.017}{3}
\resultdef{appearance/jeep_C_bases-evL1-drop10}{tides_f1_on}{0.549}{0.017}{3}
\resultdef{appearance/jeep_C_bases-evL1-drop10}{tides_lnn}{0.370}{0.008}{3}
\resultdef{appearance/jeep_C_bases-evL1-drop10}{tides_ratio}{0.86}{0.20}{3}
\resultdef{appearance/jeep_C_bases-evL1-drop10}{train_minutes}{49}{1}{3}
\resultdef{appearance/jeep_C_bases-evL1-drop10-cgrad}{iter_ms_p50}{101}{1}{3}
\resultdef{appearance/jeep_C_bases-evL1-drop10-cgrad}{iter_ms_p95}{165}{6}{3}
\resultdef{appearance/jeep_C_bases-evL1-drop10-cgrad}{lpips}{0.085}{0.005}{3}
\resultdef{appearance/jeep_C_bases-evL1-drop10-cgrad}{mask_lpips}{0.214}{0.010}{3}
\resultdef{appearance/jeep_C_bases-evL1-drop10-cgrad}{mask_psnr}{23.33}{0.15}{3}
\resultdef{appearance/jeep_C_bases-evL1-drop10-cgrad}{mask_ssim}{0.668}{0.005}{3}
\resultdef{appearance/jeep_C_bases-evL1-drop10-cgrad}{mid_lpips}{0.089}{0.006}{3}
\resultdef{appearance/jeep_C_bases-evL1-drop10-cgrad}{mid_mask_lpips}{0.220}{0.010}{3}
\resultdef{appearance/jeep_C_bases-evL1-drop10-cgrad}{mid_mask_psnr}{22.87}{0.09}{3}
\resultdef{appearance/jeep_C_bases-evL1-drop10-cgrad}{mid_mask_ssim}{0.655}{0.004}{3}
\resultdef{appearance/jeep_C_bases-evL1-drop10-cgrad}{mid_psnr}{28.73}{0.12}{3}
\resultdef{appearance/jeep_C_bases-evL1-drop10-cgrad}{mid_ssim}{0.860}{0.001}{3}
\resultdef{appearance/jeep_C_bases-evL1-drop10-cgrad}{n_dynamic}{67946}{4128}{3}
\resultdef{appearance/jeep_C_bases-evL1-drop10-cgrad}{n_static}{95553}{4625}{3}
\resultdef{appearance/jeep_C_bases-evL1-drop10-cgrad}{psnr}{29.17}{0.11}{3}
\resultdef{appearance/jeep_C_bases-evL1-drop10-cgrad}{ssim}{0.864}{0.001}{3}
\resultdef{appearance/jeep_C_bases-evL1-drop10-cgrad}{train_minutes}{48}{1}{3}
\resultdef{appearance/jeep_C_bases-evL1-drop10-nH3}{iter_ms_p50}{129}{}{1}
\resultdef{appearance/jeep_C_bases-evL1-drop10-nH3}{iter_ms_p95}{201}{}{1}
\resultdef{appearance/jeep_C_bases-evL1-drop10-nH3}{lpips}{0.100}{}{1}
\resultdef{appearance/jeep_C_bases-evL1-drop10-nH3}{mask_lpips}{0.235}{}{1}
\resultdef{appearance/jeep_C_bases-evL1-drop10-nH3}{mask_psnr}{23.14}{}{1}
\resultdef{appearance/jeep_C_bases-evL1-drop10-nH3}{mask_ssim}{0.667}{}{1}
\resultdef{appearance/jeep_C_bases-evL1-drop10-nH3}{mid_lpips}{0.099}{}{1}
\resultdef{appearance/jeep_C_bases-evL1-drop10-nH3}{mid_mask_lpips}{0.238}{}{1}
\resultdef{appearance/jeep_C_bases-evL1-drop10-nH3}{mid_mask_psnr}{22.81}{}{1}
\resultdef{appearance/jeep_C_bases-evL1-drop10-nH3}{mid_mask_ssim}{0.656}{}{1}
\resultdef{appearance/jeep_C_bases-evL1-drop10-nH3}{mid_psnr}{28.17}{}{1}
\resultdef{appearance/jeep_C_bases-evL1-drop10-nH3}{mid_ssim}{0.856}{}{1}
\resultdef{appearance/jeep_C_bases-evL1-drop10-nH3}{n_dynamic}{59586}{}{1}
\resultdef{appearance/jeep_C_bases-evL1-drop10-nH3}{n_static}{107042}{}{1}
\resultdef{appearance/jeep_C_bases-evL1-drop10-nH3}{psnr}{28.34}{}{1}
\resultdef{appearance/jeep_C_bases-evL1-drop10-nH3}{ssim}{0.859}{}{1}
\resultdef{appearance/jeep_C_bases-evL1-drop10-nH3}{tides_auc_g2s}{0.572}{}{1}
\resultdef{appearance/jeep_C_bases-evL1-drop10-nH3}{tides_auc_s2g}{0.807}{}{1}
\resultdef{appearance/jeep_C_bases-evL1-drop10-nH3}{tides_f1}{0.457}{}{1}
\resultdef{appearance/jeep_C_bases-evL1-drop10-nH3}{tides_f1_off}{0.465}{}{1}
\resultdef{appearance/jeep_C_bases-evL1-drop10-nH3}{tides_f1_on}{0.449}{}{1}
\resultdef{appearance/jeep_C_bases-evL1-drop10-nH3}{tides_lnn}{0.402}{}{1}
\resultdef{appearance/jeep_C_bases-evL1-drop10-nH3}{tides_ratio}{1.86}{}{1}
\resultdef{appearance/jeep_C_bases-evL1-drop10-nH3}{train_minutes}{61}{}{1}
\resultdef{appearance/jeep_C_bases-evL1-drop10-nH3lr1e3}{iter_ms_p50}{366}{}{1}
\resultdef{appearance/jeep_C_bases-evL1-drop10-nH3lr1e3}{iter_ms_p95}{504}{}{1}
\resultdef{appearance/jeep_C_bases-evL1-drop10-nH3lr1e3}{lpips}{0.087}{}{1}
\resultdef{appearance/jeep_C_bases-evL1-drop10-nH3lr1e3}{mask_lpips}{0.209}{}{1}
\resultdef{appearance/jeep_C_bases-evL1-drop10-nH3lr1e3}{mask_psnr}{23.34}{}{1}
\resultdef{appearance/jeep_C_bases-evL1-drop10-nH3lr1e3}{mask_ssim}{0.669}{}{1}
\resultdef{appearance/jeep_C_bases-evL1-drop10-nH3lr1e3}{mid_lpips}{0.089}{}{1}
\resultdef{appearance/jeep_C_bases-evL1-drop10-nH3lr1e3}{mid_mask_lpips}{0.218}{}{1}
\resultdef{appearance/jeep_C_bases-evL1-drop10-nH3lr1e3}{mid_mask_psnr}{22.83}{}{1}
\resultdef{appearance/jeep_C_bases-evL1-drop10-nH3lr1e3}{mid_mask_ssim}{0.654}{}{1}
\resultdef{appearance/jeep_C_bases-evL1-drop10-nH3lr1e3}{mid_psnr}{28.46}{}{1}
\resultdef{appearance/jeep_C_bases-evL1-drop10-nH3lr1e3}{mid_ssim}{0.859}{}{1}
\resultdef{appearance/jeep_C_bases-evL1-drop10-nH3lr1e3}{n_dynamic}{78216}{}{1}
\resultdef{appearance/jeep_C_bases-evL1-drop10-nH3lr1e3}{n_static}{92183}{}{1}
\resultdef{appearance/jeep_C_bases-evL1-drop10-nH3lr1e3}{psnr}{28.77}{}{1}
\resultdef{appearance/jeep_C_bases-evL1-drop10-nH3lr1e3}{ssim}{0.862}{}{1}
\resultdef{appearance/jeep_C_bases-evL1-drop10-nH3lr1e3}{tides_auc_g2s}{0.583}{}{1}
\resultdef{appearance/jeep_C_bases-evL1-drop10-nH3lr1e3}{tides_auc_s2g}{0.853}{}{1}
\resultdef{appearance/jeep_C_bases-evL1-drop10-nH3lr1e3}{tides_f1}{0.563}{}{1}
\resultdef{appearance/jeep_C_bases-evL1-drop10-nH3lr1e3}{tides_f1_off}{0.557}{}{1}
\resultdef{appearance/jeep_C_bases-evL1-drop10-nH3lr1e3}{tides_f1_on}{0.570}{}{1}
\resultdef{appearance/jeep_C_bases-evL1-drop10-nH3lr1e3}{tides_lnn}{0.371}{}{1}
\resultdef{appearance/jeep_C_bases-evL1-drop10-nH3lr1e3}{tides_ratio}{0.72}{}{1}
\resultdef{appearance/jeep_C_bases-evL1-drop10-nH3lr1e3}{train_minutes}{167}{}{1}
\resultdef{appearance/jeep_C_bases-evL1-drop10-nH3lr25e5}{iter_ms_p50}{128}{3}{3}
\resultdef{appearance/jeep_C_bases-evL1-drop10-nH3lr25e5}{iter_ms_p95}{194}{1}{3}
\resultdef{appearance/jeep_C_bases-evL1-drop10-nH3lr25e5}{lpips}{0.086}{0.005}{3}
\resultdef{appearance/jeep_C_bases-evL1-drop10-nH3lr25e5}{mask_lpips}{0.206}{0.015}{3}
\resultdef{appearance/jeep_C_bases-evL1-drop10-nH3lr25e5}{mask_psnr}{23.48}{0.06}{3}
\resultdef{appearance/jeep_C_bases-evL1-drop10-nH3lr25e5}{mask_ssim}{0.672}{0.005}{3}
\resultdef{appearance/jeep_C_bases-evL1-drop10-nH3lr25e5}{mid_lpips}{0.090}{0.005}{3}
\resultdef{appearance/jeep_C_bases-evL1-drop10-nH3lr25e5}{mid_mask_lpips}{0.217}{0.014}{3}
\resultdef{appearance/jeep_C_bases-evL1-drop10-nH3lr25e5}{mid_mask_psnr}{22.98}{0.13}{3}
\resultdef{appearance/jeep_C_bases-evL1-drop10-nH3lr25e5}{mid_mask_ssim}{0.657}{0.005}{3}
\resultdef{appearance/jeep_C_bases-evL1-drop10-nH3lr25e5}{mid_psnr}{28.49}{0.15}{3}
\resultdef{appearance/jeep_C_bases-evL1-drop10-nH3lr25e5}{mid_ssim}{0.859}{0.001}{3}
\resultdef{appearance/jeep_C_bases-evL1-drop10-nH3lr25e5}{n_dynamic}{73250}{8689}{3}
\resultdef{appearance/jeep_C_bases-evL1-drop10-nH3lr25e5}{n_static}{89164}{6456}{3}
\resultdef{appearance/jeep_C_bases-evL1-drop10-nH3lr25e5}{psnr}{28.90}{0.16}{3}
\resultdef{appearance/jeep_C_bases-evL1-drop10-nH3lr25e5}{ssim}{0.863}{0.001}{3}
\resultdef{appearance/jeep_C_bases-evL1-drop10-nH3lr25e5}{tides_auc_g2s}{0.567}{0.019}{3}
\resultdef{appearance/jeep_C_bases-evL1-drop10-nH3lr25e5}{tides_auc_s2g}{0.851}{0.027}{3}
\resultdef{appearance/jeep_C_bases-evL1-drop10-nH3lr25e5}{tides_f1}{0.543}{0.037}{3}
\resultdef{appearance/jeep_C_bases-evL1-drop10-nH3lr25e5}{tides_f1_off}{0.548}{0.040}{3}
\resultdef{appearance/jeep_C_bases-evL1-drop10-nH3lr25e5}{tides_f1_on}{0.539}{0.034}{3}
\resultdef{appearance/jeep_C_bases-evL1-drop10-nH3lr25e5}{tides_lnn}{0.381}{0.023}{3}
\resultdef{appearance/jeep_C_bases-evL1-drop10-nH3lr25e5}{tides_ratio}{0.69}{0.12}{3}
\resultdef{appearance/jeep_C_bases-evL1-drop10-nH3lr25e5}{train_minutes}{60}{1}{3}
\resultdef{appearance/jeep_C_bases-evL1-drop10-nH3lr25e5w}{iter_ms_p50}{124}{}{1}
\resultdef{appearance/jeep_C_bases-evL1-drop10-nH3lr25e5w}{iter_ms_p95}{187}{}{1}
\resultdef{appearance/jeep_C_bases-evL1-drop10-nH3lr25e5w}{lpips}{0.086}{}{1}
\resultdef{appearance/jeep_C_bases-evL1-drop10-nH3lr25e5w}{mask_lpips}{0.213}{}{1}
\resultdef{appearance/jeep_C_bases-evL1-drop10-nH3lr25e5w}{mask_psnr}{23.33}{}{1}
\resultdef{appearance/jeep_C_bases-evL1-drop10-nH3lr25e5w}{mask_ssim}{0.672}{}{1}
\resultdef{appearance/jeep_C_bases-evL1-drop10-nH3lr25e5w}{mid_lpips}{0.090}{}{1}
\resultdef{appearance/jeep_C_bases-evL1-drop10-nH3lr25e5w}{mid_mask_lpips}{0.220}{}{1}
\resultdef{appearance/jeep_C_bases-evL1-drop10-nH3lr25e5w}{mid_mask_psnr}{22.79}{}{1}
\resultdef{appearance/jeep_C_bases-evL1-drop10-nH3lr25e5w}{mid_mask_ssim}{0.655}{}{1}
\resultdef{appearance/jeep_C_bases-evL1-drop10-nH3lr25e5w}{mid_psnr}{28.38}{}{1}
\resultdef{appearance/jeep_C_bases-evL1-drop10-nH3lr25e5w}{mid_ssim}{0.859}{}{1}
\resultdef{appearance/jeep_C_bases-evL1-drop10-nH3lr25e5w}{n_dynamic}{70837}{}{1}
\resultdef{appearance/jeep_C_bases-evL1-drop10-nH3lr25e5w}{n_static}{96708}{}{1}
\resultdef{appearance/jeep_C_bases-evL1-drop10-nH3lr25e5w}{psnr}{28.79}{}{1}
\resultdef{appearance/jeep_C_bases-evL1-drop10-nH3lr25e5w}{ssim}{0.863}{}{1}
\resultdef{appearance/jeep_C_bases-evL1-drop10-nH3lr25e5w}{tides_auc_g2s}{0.585}{}{1}
\resultdef{appearance/jeep_C_bases-evL1-drop10-nH3lr25e5w}{tides_auc_s2g}{0.838}{}{1}
\resultdef{appearance/jeep_C_bases-evL1-drop10-nH3lr25e5w}{tides_f1}{0.551}{}{1}
\resultdef{appearance/jeep_C_bases-evL1-drop10-nH3lr25e5w}{tides_f1_off}{0.544}{}{1}
\resultdef{appearance/jeep_C_bases-evL1-drop10-nH3lr25e5w}{tides_f1_on}{0.559}{}{1}
\resultdef{appearance/jeep_C_bases-evL1-drop10-nH3lr25e5w}{tides_lnn}{0.383}{}{1}
\resultdef{appearance/jeep_C_bases-evL1-drop10-nH3lr25e5w}{tides_ratio}{0.71}{}{1}
\resultdef{appearance/jeep_C_bases-evL1-drop10-nH3lr25e5w}{train_minutes}{58}{}{1}
\resultdef{appearance/jeep_C_bases-evL1-drop10-shlEG}{iter_ms_p50}{121}{4}{3}
\resultdef{appearance/jeep_C_bases-evL1-drop10-shlEG}{iter_ms_p95}{180}{10}{3}
\resultdef{appearance/jeep_C_bases-evL1-drop10-shlEG}{lpips}{0.084}{0.002}{3}
\resultdef{appearance/jeep_C_bases-evL1-drop10-shlEG}{mask_lpips}{0.204}{0.003}{3}
\resultdef{appearance/jeep_C_bases-evL1-drop10-shlEG}{mask_psnr}{23.45}{0.07}{3}
\resultdef{appearance/jeep_C_bases-evL1-drop10-shlEG}{mask_ssim}{0.672}{0.001}{3}
\resultdef{appearance/jeep_C_bases-evL1-drop10-shlEG}{mid_lpips}{0.088}{0.000}{3}
\resultdef{appearance/jeep_C_bases-evL1-drop10-shlEG}{mid_mask_lpips}{0.215}{0.001}{3}
\resultdef{appearance/jeep_C_bases-evL1-drop10-shlEG}{mid_mask_psnr}{22.95}{0.06}{3}
\resultdef{appearance/jeep_C_bases-evL1-drop10-shlEG}{mid_mask_ssim}{0.658}{0.001}{3}
\resultdef{appearance/jeep_C_bases-evL1-drop10-shlEG}{mid_psnr}{28.55}{0.07}{3}
\resultdef{appearance/jeep_C_bases-evL1-drop10-shlEG}{mid_ssim}{0.859}{0.000}{3}
\resultdef{appearance/jeep_C_bases-evL1-drop10-shlEG}{n_dynamic}{75419}{3886}{3}
\resultdef{appearance/jeep_C_bases-evL1-drop10-shlEG}{n_static}{87493}{4422}{3}
\resultdef{appearance/jeep_C_bases-evL1-drop10-shlEG}{psnr}{28.97}{0.05}{3}
\resultdef{appearance/jeep_C_bases-evL1-drop10-shlEG}{ssim}{0.863}{0.000}{3}
\resultdef{appearance/jeep_C_bases-evL1-drop10-shlEG}{tides_auc_g2s}{0.583}{0.016}{2}
\resultdef{appearance/jeep_C_bases-evL1-drop10-shlEG}{tides_auc_s2g}{0.852}{0.002}{2}
\resultdef{appearance/jeep_C_bases-evL1-drop10-shlEG}{tides_f1}{0.559}{0.008}{2}
\resultdef{appearance/jeep_C_bases-evL1-drop10-shlEG}{tides_f1_off}{0.552}{0.004}{2}
\resultdef{appearance/jeep_C_bases-evL1-drop10-shlEG}{tides_f1_on}{0.567}{0.012}{2}
\resultdef{appearance/jeep_C_bases-evL1-drop10-shlEG}{tides_lnn}{0.373}{0.006}{2}
\resultdef{appearance/jeep_C_bases-evL1-drop10-shlEG}{tides_ratio}{0.65}{0.04}{2}
\resultdef{appearance/jeep_C_bases-evL1-drop10-shlEG}{train_minutes}{56}{2}{3}
\resultdef{appearance2/bird_C_bases-evL1-cgrad-drop10-nH3}{iter_ms_p50}{120}{2}{3}
\resultdef{appearance2/bird_C_bases-evL1-cgrad-drop10-nH3}{iter_ms_p95}{133}{2}{3}
\resultdef{appearance2/bird_C_bases-evL1-cgrad-drop10-nH3}{lpips}{0.067}{0.001}{3}
\resultdef{appearance2/bird_C_bases-evL1-cgrad-drop10-nH3}{mask_lpips}{0.146}{0.002}{3}
\resultdef{appearance2/bird_C_bases-evL1-cgrad-drop10-nH3}{mask_psnr}{25.41}{0.06}{3}
\resultdef{appearance2/bird_C_bases-evL1-cgrad-drop10-nH3}{mask_ssim}{0.741}{0.001}{3}
\resultdef{appearance2/bird_C_bases-evL1-cgrad-drop10-nH3}{mid_lpips}{0.076}{0.001}{3}
\resultdef{appearance2/bird_C_bases-evL1-cgrad-drop10-nH3}{mid_mask_lpips}{0.174}{0.002}{3}
\resultdef{appearance2/bird_C_bases-evL1-cgrad-drop10-nH3}{mid_mask_psnr}{24.03}{0.02}{3}
\resultdef{appearance2/bird_C_bases-evL1-cgrad-drop10-nH3}{mid_mask_ssim}{0.721}{0.001}{3}
\resultdef{appearance2/bird_C_bases-evL1-cgrad-drop10-nH3}{mid_psnr}{30.91}{0.04}{3}
\resultdef{appearance2/bird_C_bases-evL1-cgrad-drop10-nH3}{mid_ssim}{0.891}{0.001}{3}
\resultdef{appearance2/bird_C_bases-evL1-cgrad-drop10-nH3}{n_dynamic}{29893}{3629}{3}
\resultdef{appearance2/bird_C_bases-evL1-cgrad-drop10-nH3}{n_static}{66338}{5169}{3}
\resultdef{appearance2/bird_C_bases-evL1-cgrad-drop10-nH3}{psnr}{31.95}{0.03}{3}
\resultdef{appearance2/bird_C_bases-evL1-cgrad-drop10-nH3}{ssim}{0.895}{0.000}{3}
\resultdef{appearance2/bird_C_bases-evL1-cgrad-drop10-nH3}{train_minutes}{53}{1}{3}
\resultdef{appearance2/bird_C_bases-evL1-cgrad-drop10-nH3-reg1}{iter_ms_p50}{143}{2}{3}
\resultdef{appearance2/bird_C_bases-evL1-cgrad-drop10-nH3-reg1}{iter_ms_p95}{157}{3}{3}
\resultdef{appearance2/bird_C_bases-evL1-cgrad-drop10-nH3-reg1}{lpips}{0.069}{0.001}{3}
\resultdef{appearance2/bird_C_bases-evL1-cgrad-drop10-nH3-reg1}{mask_lpips}{0.150}{0.002}{3}
\resultdef{appearance2/bird_C_bases-evL1-cgrad-drop10-nH3-reg1}{mask_psnr}{25.36}{0.06}{3}
\resultdef{appearance2/bird_C_bases-evL1-cgrad-drop10-nH3-reg1}{mask_ssim}{0.741}{0.001}{3}
\resultdef{appearance2/bird_C_bases-evL1-cgrad-drop10-nH3-reg1}{mid_lpips}{0.078}{0.002}{3}
\resultdef{appearance2/bird_C_bases-evL1-cgrad-drop10-nH3-reg1}{mid_mask_lpips}{0.177}{0.002}{3}
\resultdef{appearance2/bird_C_bases-evL1-cgrad-drop10-nH3-reg1}{mid_mask_psnr}{24.03}{0.04}{3}
\resultdef{appearance2/bird_C_bases-evL1-cgrad-drop10-nH3-reg1}{mid_mask_ssim}{0.722}{0.001}{3}
\resultdef{appearance2/bird_C_bases-evL1-cgrad-drop10-nH3-reg1}{mid_psnr}{30.90}{0.07}{3}
\resultdef{appearance2/bird_C_bases-evL1-cgrad-drop10-nH3-reg1}{mid_ssim}{0.891}{0.001}{3}
\resultdef{appearance2/bird_C_bases-evL1-cgrad-drop10-nH3-reg1}{n_dynamic}{31348}{2301}{3}
\resultdef{appearance2/bird_C_bases-evL1-cgrad-drop10-nH3-reg1}{n_static}{71160}{150}{3}
\resultdef{appearance2/bird_C_bases-evL1-cgrad-drop10-nH3-reg1}{psnr}{31.92}{0.07}{3}
\resultdef{appearance2/bird_C_bases-evL1-cgrad-drop10-nH3-reg1}{ssim}{0.895}{0.000}{3}
\resultdef{appearance2/bird_C_bases-evL1-cgrad-drop10-nH3-reg1}{train_minutes}{62}{1}{3}
\resultdef{appearance2/bird_C_bases-evL1-cgrad-drop10-shl}{iter_ms_p50}{84}{26}{3}
\resultdef{appearance2/bird_C_bases-evL1-cgrad-drop10-shl}{iter_ms_p95}{97}{28}{3}
\resultdef{appearance2/bird_C_bases-evL1-cgrad-drop10-shl}{lpips}{0.069}{0.001}{3}
\resultdef{appearance2/bird_C_bases-evL1-cgrad-drop10-shl}{mask_lpips}{0.149}{0.002}{3}
\resultdef{appearance2/bird_C_bases-evL1-cgrad-drop10-shl}{mask_psnr}{25.36}{0.06}{3}
\resultdef{appearance2/bird_C_bases-evL1-cgrad-drop10-shl}{mask_ssim}{0.741}{0.000}{3}
\resultdef{appearance2/bird_C_bases-evL1-cgrad-drop10-shl}{mid_lpips}{0.078}{0.001}{3}
\resultdef{appearance2/bird_C_bases-evL1-cgrad-drop10-shl}{mid_mask_lpips}{0.176}{0.002}{3}
\resultdef{appearance2/bird_C_bases-evL1-cgrad-drop10-shl}{mid_mask_psnr}{24.02}{0.14}{3}
\resultdef{appearance2/bird_C_bases-evL1-cgrad-drop10-shl}{mid_mask_ssim}{0.722}{0.001}{3}
\resultdef{appearance2/bird_C_bases-evL1-cgrad-drop10-shl}{mid_psnr}{30.93}{0.08}{3}
\resultdef{appearance2/bird_C_bases-evL1-cgrad-drop10-shl}{mid_ssim}{0.891}{0.000}{3}
\resultdef{appearance2/bird_C_bases-evL1-cgrad-drop10-shl}{n_dynamic}{31078}{1082}{3}
\resultdef{appearance2/bird_C_bases-evL1-cgrad-drop10-shl}{n_static}{67157}{5855}{3}
\resultdef{appearance2/bird_C_bases-evL1-cgrad-drop10-shl}{psnr}{31.95}{0.08}{3}
\resultdef{appearance2/bird_C_bases-evL1-cgrad-drop10-shl}{ssim}{0.895}{0.000}{3}
\resultdef{appearance2/bird_C_bases-evL1-cgrad-drop10-shl}{train_minutes}{37}{11}{3}
\resultdef{appearance2/bird_C_bases-evL1-cgrad-drop10-shw}{iter_ms_p50}{125}{86}{3}
\resultdef{appearance2/bird_C_bases-evL1-cgrad-drop10-shw}{iter_ms_p95}{257}{243}{3}
\resultdef{appearance2/bird_C_bases-evL1-cgrad-drop10-shw}{lpips}{0.070}{0.000}{3}
\resultdef{appearance2/bird_C_bases-evL1-cgrad-drop10-shw}{mask_lpips}{0.152}{0.002}{3}
\resultdef{appearance2/bird_C_bases-evL1-cgrad-drop10-shw}{mask_psnr}{25.27}{0.10}{3}
\resultdef{appearance2/bird_C_bases-evL1-cgrad-drop10-shw}{mask_ssim}{0.739}{0.001}{3}
\resultdef{appearance2/bird_C_bases-evL1-cgrad-drop10-shw}{mid_lpips}{0.080}{0.000}{3}
\resultdef{appearance2/bird_C_bases-evL1-cgrad-drop10-shw}{mid_mask_lpips}{0.179}{0.003}{3}
\resultdef{appearance2/bird_C_bases-evL1-cgrad-drop10-shw}{mid_mask_psnr}{24.04}{0.16}{3}
\resultdef{appearance2/bird_C_bases-evL1-cgrad-drop10-shw}{mid_mask_ssim}{0.722}{0.003}{3}
\resultdef{appearance2/bird_C_bases-evL1-cgrad-drop10-shw}{mid_psnr}{30.87}{0.12}{3}
\resultdef{appearance2/bird_C_bases-evL1-cgrad-drop10-shw}{mid_ssim}{0.890}{0.001}{3}
\resultdef{appearance2/bird_C_bases-evL1-cgrad-drop10-shw}{n_dynamic}{35937}{4667}{3}
\resultdef{appearance2/bird_C_bases-evL1-cgrad-drop10-shw}{n_static}{73777}{7480}{3}
\resultdef{appearance2/bird_C_bases-evL1-cgrad-drop10-shw}{psnr}{31.84}{0.07}{3}
\resultdef{appearance2/bird_C_bases-evL1-cgrad-drop10-shw}{ssim}{0.894}{0.000}{3}
\resultdef{appearance2/bird_C_bases-evL1-cgrad-drop10-shw}{train_minutes}{65}{47}{3}
\resultdef{appearance2/bird_C_bases-evL1-cgrad-drop10-shw-reg0.1}{iter_ms_p50}{108}{2}{3}
\resultdef{appearance2/bird_C_bases-evL1-cgrad-drop10-shw-reg0.1}{iter_ms_p95}{122}{2}{3}
\resultdef{appearance2/bird_C_bases-evL1-cgrad-drop10-shw-reg0.1}{lpips}{0.069}{0.001}{3}
\resultdef{appearance2/bird_C_bases-evL1-cgrad-drop10-shw-reg0.1}{mask_lpips}{0.149}{0.003}{3}
\resultdef{appearance2/bird_C_bases-evL1-cgrad-drop10-shw-reg0.1}{mask_psnr}{25.30}{0.06}{3}
\resultdef{appearance2/bird_C_bases-evL1-cgrad-drop10-shw-reg0.1}{mask_ssim}{0.740}{0.001}{3}
\resultdef{appearance2/bird_C_bases-evL1-cgrad-drop10-shw-reg0.1}{mid_lpips}{0.078}{0.001}{3}
\resultdef{appearance2/bird_C_bases-evL1-cgrad-drop10-shw-reg0.1}{mid_mask_lpips}{0.177}{0.001}{3}
\resultdef{appearance2/bird_C_bases-evL1-cgrad-drop10-shw-reg0.1}{mid_mask_psnr}{24.02}{0.11}{3}
\resultdef{appearance2/bird_C_bases-evL1-cgrad-drop10-shw-reg0.1}{mid_mask_ssim}{0.722}{0.002}{3}
\resultdef{appearance2/bird_C_bases-evL1-cgrad-drop10-shw-reg0.1}{mid_psnr}{30.90}{0.07}{3}
\resultdef{appearance2/bird_C_bases-evL1-cgrad-drop10-shw-reg0.1}{mid_ssim}{0.891}{0.000}{3}
\resultdef{appearance2/bird_C_bases-evL1-cgrad-drop10-shw-reg0.1}{n_dynamic}{41588}{8756}{3}
\resultdef{appearance2/bird_C_bases-evL1-cgrad-drop10-shw-reg0.1}{n_static}{71496}{4070}{3}
\resultdef{appearance2/bird_C_bases-evL1-cgrad-drop10-shw-reg0.1}{psnr}{31.90}{0.06}{3}
\resultdef{appearance2/bird_C_bases-evL1-cgrad-drop10-shw-reg0.1}{ssim}{0.895}{0.000}{3}
\resultdef{appearance2/bird_C_bases-evL1-cgrad-drop10-shw-reg0.1}{train_minutes}{47}{1}{3}
\resultdef{appearance2/bird_C_bases-evL1-cgrad-drop10-shw-reg1}{iter_ms_p50}{107}{1}{3}
\resultdef{appearance2/bird_C_bases-evL1-cgrad-drop10-shw-reg1}{iter_ms_p95}{121}{1}{3}
\resultdef{appearance2/bird_C_bases-evL1-cgrad-drop10-shw-reg1}{lpips}{0.069}{0.001}{3}
\resultdef{appearance2/bird_C_bases-evL1-cgrad-drop10-shw-reg1}{mask_lpips}{0.151}{0.003}{3}
\resultdef{appearance2/bird_C_bases-evL1-cgrad-drop10-shw-reg1}{mask_psnr}{25.37}{0.07}{3}
\resultdef{appearance2/bird_C_bases-evL1-cgrad-drop10-shw-reg1}{mask_ssim}{0.740}{0.001}{3}
\resultdef{appearance2/bird_C_bases-evL1-cgrad-drop10-shw-reg1}{mid_lpips}{0.078}{0.001}{3}
\resultdef{appearance2/bird_C_bases-evL1-cgrad-drop10-shw-reg1}{mid_mask_lpips}{0.178}{0.002}{3}
\resultdef{appearance2/bird_C_bases-evL1-cgrad-drop10-shw-reg1}{mid_mask_psnr}{24.04}{0.06}{3}
\resultdef{appearance2/bird_C_bases-evL1-cgrad-drop10-shw-reg1}{mid_mask_ssim}{0.722}{0.001}{3}
\resultdef{appearance2/bird_C_bases-evL1-cgrad-drop10-shw-reg1}{mid_psnr}{30.89}{0.05}{3}
\resultdef{appearance2/bird_C_bases-evL1-cgrad-drop10-shw-reg1}{mid_ssim}{0.890}{0.000}{3}
\resultdef{appearance2/bird_C_bases-evL1-cgrad-drop10-shw-reg1}{n_dynamic}{35852}{3801}{3}
\resultdef{appearance2/bird_C_bases-evL1-cgrad-drop10-shw-reg1}{n_static}{73195}{5898}{3}
\resultdef{appearance2/bird_C_bases-evL1-cgrad-drop10-shw-reg1}{psnr}{31.93}{0.03}{3}
\resultdef{appearance2/bird_C_bases-evL1-cgrad-drop10-shw-reg1}{ssim}{0.895}{0.000}{3}
\resultdef{appearance2/bird_C_bases-evL1-cgrad-drop10-shw-reg1}{train_minutes}{47}{0}{3}
\resultdef{appearance2/bird_C_bases-evL1-cgrad-drop10-shwDC}{iter_ms_p50}{122}{45}{3}
\resultdef{appearance2/bird_C_bases-evL1-cgrad-drop10-shwDC}{iter_ms_p95}{145}{58}{3}
\resultdef{appearance2/bird_C_bases-evL1-cgrad-drop10-shwDC}{lpips}{0.072}{0.003}{3}
\resultdef{appearance2/bird_C_bases-evL1-cgrad-drop10-shwDC}{mask_lpips}{0.156}{0.005}{3}
\resultdef{appearance2/bird_C_bases-evL1-cgrad-drop10-shwDC}{mask_psnr}{25.15}{0.13}{3}
\resultdef{appearance2/bird_C_bases-evL1-cgrad-drop10-shwDC}{mask_ssim}{0.738}{0.002}{3}
\resultdef{appearance2/bird_C_bases-evL1-cgrad-drop10-shwDC}{mid_lpips}{0.081}{0.002}{3}
\resultdef{appearance2/bird_C_bases-evL1-cgrad-drop10-shwDC}{mid_mask_lpips}{0.183}{0.005}{3}
\resultdef{appearance2/bird_C_bases-evL1-cgrad-drop10-shwDC}{mid_mask_psnr}{23.87}{0.11}{3}
\resultdef{appearance2/bird_C_bases-evL1-cgrad-drop10-shwDC}{mid_mask_ssim}{0.719}{0.000}{3}
\resultdef{appearance2/bird_C_bases-evL1-cgrad-drop10-shwDC}{mid_psnr}{30.60}{0.13}{3}
\resultdef{appearance2/bird_C_bases-evL1-cgrad-drop10-shwDC}{mid_ssim}{0.889}{0.000}{3}
\resultdef{appearance2/bird_C_bases-evL1-cgrad-drop10-shwDC}{n_dynamic}{38881}{3352}{3}
\resultdef{appearance2/bird_C_bases-evL1-cgrad-drop10-shwDC}{n_static}{80991}{10955}{3}
\resultdef{appearance2/bird_C_bases-evL1-cgrad-drop10-shwDC}{psnr}{31.58}{0.13}{3}
\resultdef{appearance2/bird_C_bases-evL1-cgrad-drop10-shwDC}{ssim}{0.893}{0.001}{3}
\resultdef{appearance2/bird_C_bases-evL1-cgrad-drop10-shwDC}{train_minutes}{54}{20}{3}
\resultdef{appearance2/bird_C_bases-evL1-cgrad-nH3}{iter_ms_p50}{103}{37}{3}
\resultdef{appearance2/bird_C_bases-evL1-cgrad-nH3}{iter_ms_p95}{116}{38}{3}
\resultdef{appearance2/bird_C_bases-evL1-cgrad-nH3}{lpips}{0.059}{0.001}{3}
\resultdef{appearance2/bird_C_bases-evL1-cgrad-nH3}{mask_lpips}{0.127}{0.002}{3}
\resultdef{appearance2/bird_C_bases-evL1-cgrad-nH3}{mask_psnr}{26.47}{0.12}{3}
\resultdef{appearance2/bird_C_bases-evL1-cgrad-nH3}{mask_ssim}{0.753}{0.002}{3}
\resultdef{appearance2/bird_C_bases-evL1-cgrad-nH3}{mid_lpips}{0.067}{0.001}{3}
\resultdef{appearance2/bird_C_bases-evL1-cgrad-nH3}{mid_mask_lpips}{0.148}{0.001}{3}
\resultdef{appearance2/bird_C_bases-evL1-cgrad-nH3}{mid_mask_psnr}{25.35}{0.06}{3}
\resultdef{appearance2/bird_C_bases-evL1-cgrad-nH3}{mid_mask_ssim}{0.735}{0.002}{3}
\resultdef{appearance2/bird_C_bases-evL1-cgrad-nH3}{mid_psnr}{32.03}{0.07}{3}
\resultdef{appearance2/bird_C_bases-evL1-cgrad-nH3}{mid_ssim}{0.894}{0.001}{3}
\resultdef{appearance2/bird_C_bases-evL1-cgrad-nH3}{n_dynamic}{35795}{1003}{3}
\resultdef{appearance2/bird_C_bases-evL1-cgrad-nH3}{n_static}{68753}{7840}{3}
\resultdef{appearance2/bird_C_bases-evL1-cgrad-nH3}{psnr}{32.90}{0.13}{3}
\resultdef{appearance2/bird_C_bases-evL1-cgrad-nH3}{ssim}{0.898}{0.001}{3}
\resultdef{appearance2/bird_C_bases-evL1-cgrad-nH3}{train_minutes}{46}{16}{3}
\resultdef{appearance2/bird_C_bases-evL1-cgrad-shl}{iter_ms_p50}{56}{4}{3}
\resultdef{appearance2/bird_C_bases-evL1-cgrad-shl}{iter_ms_p95}{64}{4}{3}
\resultdef{appearance2/bird_C_bases-evL1-cgrad-shl}{lpips}{0.062}{0.000}{3}
\resultdef{appearance2/bird_C_bases-evL1-cgrad-shl}{mask_lpips}{0.134}{0.001}{3}
\resultdef{appearance2/bird_C_bases-evL1-cgrad-shl}{mask_psnr}{26.29}{0.05}{3}
\resultdef{appearance2/bird_C_bases-evL1-cgrad-shl}{mask_ssim}{0.750}{0.001}{3}
\resultdef{appearance2/bird_C_bases-evL1-cgrad-shl}{mid_lpips}{0.070}{0.001}{3}
\resultdef{appearance2/bird_C_bases-evL1-cgrad-shl}{mid_mask_lpips}{0.157}{0.000}{3}
\resultdef{appearance2/bird_C_bases-evL1-cgrad-shl}{mid_mask_psnr}{25.22}{0.08}{3}
\resultdef{appearance2/bird_C_bases-evL1-cgrad-shl}{mid_mask_ssim}{0.733}{0.001}{3}
\resultdef{appearance2/bird_C_bases-evL1-cgrad-shl}{mid_psnr}{31.85}{0.07}{3}
\resultdef{appearance2/bird_C_bases-evL1-cgrad-shl}{mid_ssim}{0.893}{0.001}{3}
\resultdef{appearance2/bird_C_bases-evL1-cgrad-shl}{n_dynamic}{36072}{5598}{3}
\resultdef{appearance2/bird_C_bases-evL1-cgrad-shl}{n_static}{82965}{14608}{3}
\resultdef{appearance2/bird_C_bases-evL1-cgrad-shl}{psnr}{32.71}{0.06}{3}
\resultdef{appearance2/bird_C_bases-evL1-cgrad-shl}{ssim}{0.897}{0.001}{3}
\resultdef{appearance2/bird_C_bases-evL1-cgrad-shl}{train_minutes}{25}{2}{3}
\resultdef{appearance2/bird_C_bases-evL1-cgrad-shw}{iter_ms_p50}{79}{23}{3}
\resultdef{appearance2/bird_C_bases-evL1-cgrad-shw}{iter_ms_p95}{92}{27}{3}
\resultdef{appearance2/bird_C_bases-evL1-cgrad-shw}{lpips}{0.062}{0.001}{3}
\resultdef{appearance2/bird_C_bases-evL1-cgrad-shw}{mask_lpips}{0.131}{0.001}{3}
\resultdef{appearance2/bird_C_bases-evL1-cgrad-shw}{mask_psnr}{26.44}{0.13}{3}
\resultdef{appearance2/bird_C_bases-evL1-cgrad-shw}{mask_ssim}{0.752}{0.001}{3}
\resultdef{appearance2/bird_C_bases-evL1-cgrad-shw}{mid_lpips}{0.070}{0.001}{3}
\resultdef{appearance2/bird_C_bases-evL1-cgrad-shw}{mid_mask_lpips}{0.155}{0.002}{3}
\resultdef{appearance2/bird_C_bases-evL1-cgrad-shw}{mid_mask_psnr}{25.33}{0.16}{3}
\resultdef{appearance2/bird_C_bases-evL1-cgrad-shw}{mid_mask_ssim}{0.734}{0.001}{3}
\resultdef{appearance2/bird_C_bases-evL1-cgrad-shw}{mid_psnr}{31.94}{0.11}{3}
\resultdef{appearance2/bird_C_bases-evL1-cgrad-shw}{mid_ssim}{0.893}{0.001}{3}
\resultdef{appearance2/bird_C_bases-evL1-cgrad-shw}{n_dynamic}{38020}{3988}{3}
\resultdef{appearance2/bird_C_bases-evL1-cgrad-shw}{n_static}{65930}{2935}{3}
\resultdef{appearance2/bird_C_bases-evL1-cgrad-shw}{psnr}{32.82}{0.12}{3}
\resultdef{appearance2/bird_C_bases-evL1-cgrad-shw}{ssim}{0.897}{0.001}{3}
\resultdef{appearance2/bird_C_bases-evL1-cgrad-shw}{train_minutes}{35}{10}{3}
\resultdef{appearance2/bird_C_bases-evL1-cgrad-shwDC}{iter_ms_p50}{81}{24}{3}
\resultdef{appearance2/bird_C_bases-evL1-cgrad-shwDC}{iter_ms_p95}{94}{27}{3}
\resultdef{appearance2/bird_C_bases-evL1-cgrad-shwDC}{lpips}{0.062}{0.001}{3}
\resultdef{appearance2/bird_C_bases-evL1-cgrad-shwDC}{mask_lpips}{0.131}{0.004}{3}
\resultdef{appearance2/bird_C_bases-evL1-cgrad-shwDC}{mask_psnr}{26.42}{0.09}{3}
\resultdef{appearance2/bird_C_bases-evL1-cgrad-shwDC}{mask_ssim}{0.753}{0.001}{3}
\resultdef{appearance2/bird_C_bases-evL1-cgrad-shwDC}{mid_lpips}{0.070}{0.001}{3}
\resultdef{appearance2/bird_C_bases-evL1-cgrad-shwDC}{mid_mask_lpips}{0.154}{0.002}{3}
\resultdef{appearance2/bird_C_bases-evL1-cgrad-shwDC}{mid_mask_psnr}{25.24}{0.10}{3}
\resultdef{appearance2/bird_C_bases-evL1-cgrad-shwDC}{mid_mask_ssim}{0.734}{0.001}{3}
\resultdef{appearance2/bird_C_bases-evL1-cgrad-shwDC}{mid_psnr}{31.85}{0.05}{3}
\resultdef{appearance2/bird_C_bases-evL1-cgrad-shwDC}{mid_ssim}{0.893}{0.000}{3}
\resultdef{appearance2/bird_C_bases-evL1-cgrad-shwDC}{n_dynamic}{34051}{3227}{3}
\resultdef{appearance2/bird_C_bases-evL1-cgrad-shwDC}{n_static}{76616}{9775}{3}
\resultdef{appearance2/bird_C_bases-evL1-cgrad-shwDC}{psnr}{32.73}{0.04}{3}
\resultdef{appearance2/bird_C_bases-evL1-cgrad-shwDC}{ssim}{0.897}{0.000}{3}
\resultdef{appearance2/bird_C_bases-evL1-cgrad-shwDC}{train_minutes}{36}{11}{3}
\resultdef{appearance2/bird_C_bases-evL1-drop10-shwDet}{iter_ms_p50}{96}{2}{3}
\resultdef{appearance2/bird_C_bases-evL1-drop10-shwDet}{iter_ms_p95}{116}{2}{3}
\resultdef{appearance2/bird_C_bases-evL1-drop10-shwDet}{lpips}{0.072}{0.001}{3}
\resultdef{appearance2/bird_C_bases-evL1-drop10-shwDet}{mask_lpips}{0.156}{0.002}{3}
\resultdef{appearance2/bird_C_bases-evL1-drop10-shwDet}{mask_psnr}{25.00}{0.11}{3}
\resultdef{appearance2/bird_C_bases-evL1-drop10-shwDet}{mask_ssim}{0.737}{0.001}{3}
\resultdef{appearance2/bird_C_bases-evL1-drop10-shwDet}{mid_lpips}{0.081}{0.001}{3}
\resultdef{appearance2/bird_C_bases-evL1-drop10-shwDet}{mid_mask_lpips}{0.184}{0.004}{3}
\resultdef{appearance2/bird_C_bases-evL1-drop10-shwDet}{mid_mask_psnr}{23.71}{0.06}{3}
\resultdef{appearance2/bird_C_bases-evL1-drop10-shwDet}{mid_mask_ssim}{0.719}{0.001}{3}
\resultdef{appearance2/bird_C_bases-evL1-drop10-shwDet}{mid_psnr}{30.43}{0.03}{3}
\resultdef{appearance2/bird_C_bases-evL1-drop10-shwDet}{mid_ssim}{0.888}{0.000}{3}
\resultdef{appearance2/bird_C_bases-evL1-drop10-shwDet}{n_dynamic}{35793}{2933}{3}
\resultdef{appearance2/bird_C_bases-evL1-drop10-shwDet}{n_static}{74572}{13534}{3}
\resultdef{appearance2/bird_C_bases-evL1-drop10-shwDet}{psnr}{31.41}{0.06}{3}
\resultdef{appearance2/bird_C_bases-evL1-drop10-shwDet}{ssim}{0.892}{0.000}{3}
\resultdef{appearance2/bird_C_bases-evL1-drop10-shwDet}{train_minutes}{43}{1}{3}
\resultdef{appearance2/bird_C_bases-evL1-shwDet}{iter_ms_p50}{92}{1}{3}
\resultdef{appearance2/bird_C_bases-evL1-shwDet}{iter_ms_p95}{108}{2}{3}
\resultdef{appearance2/bird_C_bases-evL1-shwDet}{lpips}{0.063}{0.002}{3}
\resultdef{appearance2/bird_C_bases-evL1-shwDet}{mask_lpips}{0.132}{0.004}{3}
\resultdef{appearance2/bird_C_bases-evL1-shwDet}{mask_psnr}{26.27}{0.04}{3}
\resultdef{appearance2/bird_C_bases-evL1-shwDet}{mask_ssim}{0.751}{0.001}{3}
\resultdef{appearance2/bird_C_bases-evL1-shwDet}{mid_lpips}{0.071}{0.002}{3}
\resultdef{appearance2/bird_C_bases-evL1-shwDet}{mid_mask_lpips}{0.156}{0.002}{3}
\resultdef{appearance2/bird_C_bases-evL1-shwDet}{mid_mask_psnr}{24.94}{0.10}{3}
\resultdef{appearance2/bird_C_bases-evL1-shwDet}{mid_mask_ssim}{0.731}{0.001}{3}
\resultdef{appearance2/bird_C_bases-evL1-shwDet}{mid_psnr}{31.61}{0.04}{3}
\resultdef{appearance2/bird_C_bases-evL1-shwDet}{mid_ssim}{0.892}{0.000}{3}
\resultdef{appearance2/bird_C_bases-evL1-shwDet}{n_dynamic}{33841}{3597}{3}
\resultdef{appearance2/bird_C_bases-evL1-shwDet}{n_static}{68263}{5919}{3}
\resultdef{appearance2/bird_C_bases-evL1-shwDet}{psnr}{32.56}{0.01}{3}
\resultdef{appearance2/bird_C_bases-evL1-shwDet}{ssim}{0.896}{0.000}{3}
\resultdef{appearance2/bird_C_bases-evL1-shwDet}{train_minutes}{41}{1}{3}
\resultdef{appearance2/excavator_C_bases-evL1-cgrad-drop10-nH3}{iter_ms_p50}{120}{2}{3}
\resultdef{appearance2/excavator_C_bases-evL1-cgrad-drop10-nH3}{iter_ms_p95}{134}{2}{3}
\resultdef{appearance2/excavator_C_bases-evL1-cgrad-drop10-nH3}{lpips}{0.096}{0.001}{3}
\resultdef{appearance2/excavator_C_bases-evL1-cgrad-drop10-nH3}{mask_lpips}{0.142}{0.002}{3}
\resultdef{appearance2/excavator_C_bases-evL1-cgrad-drop10-nH3}{mask_psnr}{26.15}{0.18}{3}
\resultdef{appearance2/excavator_C_bases-evL1-cgrad-drop10-nH3}{mask_ssim}{0.791}{0.003}{3}
\resultdef{appearance2/excavator_C_bases-evL1-cgrad-drop10-nH3}{mid_lpips}{0.110}{0.001}{3}
\resultdef{appearance2/excavator_C_bases-evL1-cgrad-drop10-nH3}{mid_mask_lpips}{0.165}{0.002}{3}
\resultdef{appearance2/excavator_C_bases-evL1-cgrad-drop10-nH3}{mid_mask_psnr}{24.82}{0.13}{3}
\resultdef{appearance2/excavator_C_bases-evL1-cgrad-drop10-nH3}{mid_mask_ssim}{0.769}{0.003}{3}
\resultdef{appearance2/excavator_C_bases-evL1-cgrad-drop10-nH3}{mid_psnr}{29.94}{0.12}{3}
\resultdef{appearance2/excavator_C_bases-evL1-cgrad-drop10-nH3}{mid_ssim}{0.905}{0.001}{3}
\resultdef{appearance2/excavator_C_bases-evL1-cgrad-drop10-nH3}{n_dynamic}{33477}{1117}{3}
\resultdef{appearance2/excavator_C_bases-evL1-cgrad-drop10-nH3}{n_static}{45798}{1434}{3}
\resultdef{appearance2/excavator_C_bases-evL1-cgrad-drop10-nH3}{psnr}{31.11}{0.09}{3}
\resultdef{appearance2/excavator_C_bases-evL1-cgrad-drop10-nH3}{ssim}{0.912}{0.000}{3}
\resultdef{appearance2/excavator_C_bases-evL1-cgrad-drop10-nH3}{train_minutes}{53}{1}{3}
\resultdef{appearance2/excavator_C_bases-evL1-cgrad-drop10-nH3-reg1}{iter_ms_p50}{138}{1}{3}
\resultdef{appearance2/excavator_C_bases-evL1-cgrad-drop10-nH3-reg1}{iter_ms_p95}{152}{2}{3}
\resultdef{appearance2/excavator_C_bases-evL1-cgrad-drop10-nH3-reg1}{lpips}{0.099}{0.005}{3}
\resultdef{appearance2/excavator_C_bases-evL1-cgrad-drop10-nH3-reg1}{mask_lpips}{0.144}{0.004}{3}
\resultdef{appearance2/excavator_C_bases-evL1-cgrad-drop10-nH3-reg1}{mask_psnr}{26.05}{0.12}{3}
\resultdef{appearance2/excavator_C_bases-evL1-cgrad-drop10-nH3-reg1}{mask_ssim}{0.790}{0.001}{3}
\resultdef{appearance2/excavator_C_bases-evL1-cgrad-drop10-nH3-reg1}{mid_lpips}{0.116}{0.006}{3}
\resultdef{appearance2/excavator_C_bases-evL1-cgrad-drop10-nH3-reg1}{mid_mask_lpips}{0.170}{0.004}{3}
\resultdef{appearance2/excavator_C_bases-evL1-cgrad-drop10-nH3-reg1}{mid_mask_psnr}{24.64}{0.14}{3}
\resultdef{appearance2/excavator_C_bases-evL1-cgrad-drop10-nH3-reg1}{mid_mask_ssim}{0.766}{0.000}{3}
\resultdef{appearance2/excavator_C_bases-evL1-cgrad-drop10-nH3-reg1}{mid_psnr}{29.63}{0.28}{3}
\resultdef{appearance2/excavator_C_bases-evL1-cgrad-drop10-nH3-reg1}{mid_ssim}{0.902}{0.002}{3}
\resultdef{appearance2/excavator_C_bases-evL1-cgrad-drop10-nH3-reg1}{n_dynamic}{34928}{1059}{3}
\resultdef{appearance2/excavator_C_bases-evL1-cgrad-drop10-nH3-reg1}{n_static}{46621}{1519}{3}
\resultdef{appearance2/excavator_C_bases-evL1-cgrad-drop10-nH3-reg1}{psnr}{30.90}{0.25}{3}
\resultdef{appearance2/excavator_C_bases-evL1-cgrad-drop10-nH3-reg1}{ssim}{0.910}{0.002}{3}
\resultdef{appearance2/excavator_C_bases-evL1-cgrad-drop10-nH3-reg1}{train_minutes}{61}{1}{3}
\resultdef{appearance2/excavator_C_bases-evL1-cgrad-drop10-shl}{iter_ms_p50}{111}{0}{3}
\resultdef{appearance2/excavator_C_bases-evL1-cgrad-drop10-shl}{iter_ms_p95}{126}{1}{3}
\resultdef{appearance2/excavator_C_bases-evL1-cgrad-drop10-shl}{lpips}{0.098}{0.001}{3}
\resultdef{appearance2/excavator_C_bases-evL1-cgrad-drop10-shl}{mask_lpips}{0.144}{0.003}{3}
\resultdef{appearance2/excavator_C_bases-evL1-cgrad-drop10-shl}{mask_psnr}{25.90}{0.14}{3}
\resultdef{appearance2/excavator_C_bases-evL1-cgrad-drop10-shl}{mask_ssim}{0.786}{0.005}{3}
\resultdef{appearance2/excavator_C_bases-evL1-cgrad-drop10-shl}{mid_lpips}{0.114}{0.002}{3}
\resultdef{appearance2/excavator_C_bases-evL1-cgrad-drop10-shl}{mid_mask_lpips}{0.168}{0.004}{3}
\resultdef{appearance2/excavator_C_bases-evL1-cgrad-drop10-shl}{mid_mask_psnr}{24.54}{0.06}{3}
\resultdef{appearance2/excavator_C_bases-evL1-cgrad-drop10-shl}{mid_mask_ssim}{0.763}{0.005}{3}
\resultdef{appearance2/excavator_C_bases-evL1-cgrad-drop10-shl}{mid_psnr}{29.66}{0.10}{3}
\resultdef{appearance2/excavator_C_bases-evL1-cgrad-drop10-shl}{mid_ssim}{0.903}{0.002}{3}
\resultdef{appearance2/excavator_C_bases-evL1-cgrad-drop10-shl}{n_dynamic}{36474}{6625}{3}
\resultdef{appearance2/excavator_C_bases-evL1-cgrad-drop10-shl}{n_static}{46059}{7390}{3}
\resultdef{appearance2/excavator_C_bases-evL1-cgrad-drop10-shl}{psnr}{30.84}{0.13}{3}
\resultdef{appearance2/excavator_C_bases-evL1-cgrad-drop10-shl}{ssim}{0.911}{0.001}{3}
\resultdef{appearance2/excavator_C_bases-evL1-cgrad-drop10-shl}{train_minutes}{49}{0}{3}
\resultdef{appearance2/excavator_C_bases-evL1-cgrad-drop10-shw}{iter_ms_p50}{71}{20}{3}
\resultdef{appearance2/excavator_C_bases-evL1-cgrad-drop10-shw}{iter_ms_p95}{85}{21}{3}
\resultdef{appearance2/excavator_C_bases-evL1-cgrad-drop10-shw}{lpips}{0.102}{0.001}{3}
\resultdef{appearance2/excavator_C_bases-evL1-cgrad-drop10-shw}{mask_lpips}{0.148}{0.000}{3}
\resultdef{appearance2/excavator_C_bases-evL1-cgrad-drop10-shw}{mask_psnr}{25.80}{0.10}{3}
\resultdef{appearance2/excavator_C_bases-evL1-cgrad-drop10-shw}{mask_ssim}{0.783}{0.004}{3}
\resultdef{appearance2/excavator_C_bases-evL1-cgrad-drop10-shw}{mid_lpips}{0.116}{0.000}{3}
\resultdef{appearance2/excavator_C_bases-evL1-cgrad-drop10-shw}{mid_mask_lpips}{0.171}{0.003}{3}
\resultdef{appearance2/excavator_C_bases-evL1-cgrad-drop10-shw}{mid_mask_psnr}{24.50}{0.17}{3}
\resultdef{appearance2/excavator_C_bases-evL1-cgrad-drop10-shw}{mid_mask_ssim}{0.759}{0.007}{3}
\resultdef{appearance2/excavator_C_bases-evL1-cgrad-drop10-shw}{mid_psnr}{29.52}{0.19}{3}
\resultdef{appearance2/excavator_C_bases-evL1-cgrad-drop10-shw}{mid_ssim}{0.900}{0.002}{3}
\resultdef{appearance2/excavator_C_bases-evL1-cgrad-drop10-shw}{n_dynamic}{38115}{2621}{3}
\resultdef{appearance2/excavator_C_bases-evL1-cgrad-drop10-shw}{n_static}{48533}{9115}{3}
\resultdef{appearance2/excavator_C_bases-evL1-cgrad-drop10-shw}{psnr}{30.67}{0.10}{3}
\resultdef{appearance2/excavator_C_bases-evL1-cgrad-drop10-shw}{ssim}{0.908}{0.001}{3}
\resultdef{appearance2/excavator_C_bases-evL1-cgrad-drop10-shw}{train_minutes}{32}{9}{3}
\resultdef{appearance2/excavator_C_bases-evL1-cgrad-drop10-shw-reg0.1}{iter_ms_p50}{106}{1}{3}
\resultdef{appearance2/excavator_C_bases-evL1-cgrad-drop10-shw-reg0.1}{iter_ms_p95}{121}{2}{3}
\resultdef{appearance2/excavator_C_bases-evL1-cgrad-drop10-shw-reg0.1}{lpips}{0.100}{0.004}{3}
\resultdef{appearance2/excavator_C_bases-evL1-cgrad-drop10-shw-reg0.1}{mask_lpips}{0.145}{0.004}{3}
\resultdef{appearance2/excavator_C_bases-evL1-cgrad-drop10-shw-reg0.1}{mask_psnr}{25.89}{0.16}{3}
\resultdef{appearance2/excavator_C_bases-evL1-cgrad-drop10-shw-reg0.1}{mask_ssim}{0.788}{0.002}{3}
\resultdef{appearance2/excavator_C_bases-evL1-cgrad-drop10-shw-reg0.1}{mid_lpips}{0.117}{0.005}{3}
\resultdef{appearance2/excavator_C_bases-evL1-cgrad-drop10-shw-reg0.1}{mid_mask_lpips}{0.171}{0.003}{3}
\resultdef{appearance2/excavator_C_bases-evL1-cgrad-drop10-shw-reg0.1}{mid_mask_psnr}{24.60}{0.05}{3}
\resultdef{appearance2/excavator_C_bases-evL1-cgrad-drop10-shw-reg0.1}{mid_mask_ssim}{0.765}{0.001}{3}
\resultdef{appearance2/excavator_C_bases-evL1-cgrad-drop10-shw-reg0.1}{mid_psnr}{29.53}{0.19}{3}
\resultdef{appearance2/excavator_C_bases-evL1-cgrad-drop10-shw-reg0.1}{mid_ssim}{0.902}{0.001}{3}
\resultdef{appearance2/excavator_C_bases-evL1-cgrad-drop10-shw-reg0.1}{n_dynamic}{34483}{3771}{3}
\resultdef{appearance2/excavator_C_bases-evL1-cgrad-drop10-shw-reg0.1}{n_static}{55193}{2511}{3}
\resultdef{appearance2/excavator_C_bases-evL1-cgrad-drop10-shw-reg0.1}{psnr}{30.74}{0.24}{3}
\resultdef{appearance2/excavator_C_bases-evL1-cgrad-drop10-shw-reg0.1}{ssim}{0.910}{0.001}{3}
\resultdef{appearance2/excavator_C_bases-evL1-cgrad-drop10-shw-reg0.1}{train_minutes}{47}{1}{3}
\resultdef{appearance2/excavator_C_bases-evL1-cgrad-drop10-shw-reg1}{iter_ms_p50}{107}{0}{3}
\resultdef{appearance2/excavator_C_bases-evL1-cgrad-drop10-shw-reg1}{iter_ms_p95}{122}{1}{3}
\resultdef{appearance2/excavator_C_bases-evL1-cgrad-drop10-shw-reg1}{lpips}{0.098}{0.001}{3}
\resultdef{appearance2/excavator_C_bases-evL1-cgrad-drop10-shw-reg1}{mask_lpips}{0.143}{0.001}{3}
\resultdef{appearance2/excavator_C_bases-evL1-cgrad-drop10-shw-reg1}{mask_psnr}{25.97}{0.01}{3}
\resultdef{appearance2/excavator_C_bases-evL1-cgrad-drop10-shw-reg1}{mask_ssim}{0.789}{0.001}{3}
\resultdef{appearance2/excavator_C_bases-evL1-cgrad-drop10-shw-reg1}{mid_lpips}{0.112}{0.002}{3}
\resultdef{appearance2/excavator_C_bases-evL1-cgrad-drop10-shw-reg1}{mid_mask_lpips}{0.167}{0.003}{3}
\resultdef{appearance2/excavator_C_bases-evL1-cgrad-drop10-shw-reg1}{mid_mask_psnr}{24.60}{0.13}{3}
\resultdef{appearance2/excavator_C_bases-evL1-cgrad-drop10-shw-reg1}{mid_mask_ssim}{0.765}{0.003}{3}
\resultdef{appearance2/excavator_C_bases-evL1-cgrad-drop10-shw-reg1}{mid_psnr}{29.70}{0.12}{3}
\resultdef{appearance2/excavator_C_bases-evL1-cgrad-drop10-shw-reg1}{mid_ssim}{0.904}{0.001}{3}
\resultdef{appearance2/excavator_C_bases-evL1-cgrad-drop10-shw-reg1}{n_dynamic}{31866}{2588}{3}
\resultdef{appearance2/excavator_C_bases-evL1-cgrad-drop10-shw-reg1}{n_static}{48719}{1434}{3}
\resultdef{appearance2/excavator_C_bases-evL1-cgrad-drop10-shw-reg1}{psnr}{30.88}{0.02}{3}
\resultdef{appearance2/excavator_C_bases-evL1-cgrad-drop10-shw-reg1}{ssim}{0.911}{0.000}{3}
\resultdef{appearance2/excavator_C_bases-evL1-cgrad-drop10-shw-reg1}{train_minutes}{48}{0}{3}
\resultdef{appearance2/excavator_C_bases-evL1-cgrad-drop10-shwDC}{iter_ms_p50}{97}{1}{3}
\resultdef{appearance2/excavator_C_bases-evL1-cgrad-drop10-shwDC}{iter_ms_p95}{111}{1}{3}
\resultdef{appearance2/excavator_C_bases-evL1-cgrad-drop10-shwDC}{lpips}{0.101}{0.002}{3}
\resultdef{appearance2/excavator_C_bases-evL1-cgrad-drop10-shwDC}{mask_lpips}{0.148}{0.002}{3}
\resultdef{appearance2/excavator_C_bases-evL1-cgrad-drop10-shwDC}{mask_psnr}{25.89}{0.13}{3}
\resultdef{appearance2/excavator_C_bases-evL1-cgrad-drop10-shwDC}{mask_ssim}{0.786}{0.002}{3}
\resultdef{appearance2/excavator_C_bases-evL1-cgrad-drop10-shwDC}{mid_lpips}{0.115}{0.003}{3}
\resultdef{appearance2/excavator_C_bases-evL1-cgrad-drop10-shwDC}{mid_mask_lpips}{0.172}{0.003}{3}
\resultdef{appearance2/excavator_C_bases-evL1-cgrad-drop10-shwDC}{mid_mask_psnr}{24.56}{0.30}{3}
\resultdef{appearance2/excavator_C_bases-evL1-cgrad-drop10-shwDC}{mid_mask_ssim}{0.763}{0.003}{3}
\resultdef{appearance2/excavator_C_bases-evL1-cgrad-drop10-shwDC}{mid_psnr}{29.64}{0.27}{3}
\resultdef{appearance2/excavator_C_bases-evL1-cgrad-drop10-shwDC}{mid_ssim}{0.902}{0.001}{3}
\resultdef{appearance2/excavator_C_bases-evL1-cgrad-drop10-shwDC}{n_dynamic}{33137}{2428}{3}
\resultdef{appearance2/excavator_C_bases-evL1-cgrad-drop10-shwDC}{n_static}{54971}{9215}{3}
\resultdef{appearance2/excavator_C_bases-evL1-cgrad-drop10-shwDC}{psnr}{30.78}{0.11}{3}
\resultdef{appearance2/excavator_C_bases-evL1-cgrad-drop10-shwDC}{ssim}{0.909}{0.001}{3}
\resultdef{appearance2/excavator_C_bases-evL1-cgrad-drop10-shwDC}{train_minutes}{43}{0}{3}
\resultdef{appearance2/excavator_C_bases-evL1-cgrad-nH3}{iter_ms_p50}{97}{37}{3}
\resultdef{appearance2/excavator_C_bases-evL1-cgrad-nH3}{iter_ms_p95}{109}{41}{3}
\resultdef{appearance2/excavator_C_bases-evL1-cgrad-nH3}{lpips}{0.089}{0.001}{3}
\resultdef{appearance2/excavator_C_bases-evL1-cgrad-nH3}{mask_lpips}{0.132}{0.001}{3}
\resultdef{appearance2/excavator_C_bases-evL1-cgrad-nH3}{mask_psnr}{26.95}{0.04}{3}
\resultdef{appearance2/excavator_C_bases-evL1-cgrad-nH3}{mask_ssim}{0.803}{0.002}{3}
\resultdef{appearance2/excavator_C_bases-evL1-cgrad-nH3}{mid_lpips}{0.104}{0.002}{3}
\resultdef{appearance2/excavator_C_bases-evL1-cgrad-nH3}{mid_mask_lpips}{0.159}{0.003}{3}
\resultdef{appearance2/excavator_C_bases-evL1-cgrad-nH3}{mid_mask_psnr}{25.56}{0.09}{3}
\resultdef{appearance2/excavator_C_bases-evL1-cgrad-nH3}{mid_mask_ssim}{0.780}{0.004}{3}
\resultdef{appearance2/excavator_C_bases-evL1-cgrad-nH3}{mid_psnr}{30.58}{0.11}{3}
\resultdef{appearance2/excavator_C_bases-evL1-cgrad-nH3}{mid_ssim}{0.909}{0.002}{3}
\resultdef{appearance2/excavator_C_bases-evL1-cgrad-nH3}{n_dynamic}{31417}{2828}{3}
\resultdef{appearance2/excavator_C_bases-evL1-cgrad-nH3}{n_static}{46209}{4211}{3}
\resultdef{appearance2/excavator_C_bases-evL1-cgrad-nH3}{psnr}{31.81}{0.03}{3}
\resultdef{appearance2/excavator_C_bases-evL1-cgrad-nH3}{ssim}{0.916}{0.001}{3}
\resultdef{appearance2/excavator_C_bases-evL1-cgrad-nH3}{train_minutes}{43}{16}{3}
\resultdef{appearance2/excavator_C_bases-evL1-cgrad-shl}{iter_ms_p50}{91}{35}{3}
\resultdef{appearance2/excavator_C_bases-evL1-cgrad-shl}{iter_ms_p95}{103}{38}{3}
\resultdef{appearance2/excavator_C_bases-evL1-cgrad-shl}{lpips}{0.093}{0.001}{3}
\resultdef{appearance2/excavator_C_bases-evL1-cgrad-shl}{mask_lpips}{0.136}{0.002}{3}
\resultdef{appearance2/excavator_C_bases-evL1-cgrad-shl}{mask_psnr}{26.70}{0.10}{3}
\resultdef{appearance2/excavator_C_bases-evL1-cgrad-shl}{mask_ssim}{0.799}{0.002}{3}
\resultdef{appearance2/excavator_C_bases-evL1-cgrad-shl}{mid_lpips}{0.106}{0.002}{3}
\resultdef{appearance2/excavator_C_bases-evL1-cgrad-shl}{mid_mask_lpips}{0.160}{0.005}{3}
\resultdef{appearance2/excavator_C_bases-evL1-cgrad-shl}{mid_mask_psnr}{25.45}{0.19}{3}
\resultdef{appearance2/excavator_C_bases-evL1-cgrad-shl}{mid_mask_ssim}{0.777}{0.004}{3}
\resultdef{appearance2/excavator_C_bases-evL1-cgrad-shl}{mid_psnr}{30.44}{0.19}{3}
\resultdef{appearance2/excavator_C_bases-evL1-cgrad-shl}{mid_ssim}{0.907}{0.002}{3}
\resultdef{appearance2/excavator_C_bases-evL1-cgrad-shl}{n_dynamic}{34913}{5315}{3}
\resultdef{appearance2/excavator_C_bases-evL1-cgrad-shl}{n_static}{44186}{4360}{3}
\resultdef{appearance2/excavator_C_bases-evL1-cgrad-shl}{psnr}{31.54}{0.13}{3}
\resultdef{appearance2/excavator_C_bases-evL1-cgrad-shl}{ssim}{0.914}{0.002}{3}
\resultdef{appearance2/excavator_C_bases-evL1-cgrad-shl}{train_minutes}{41}{15}{3}
\resultdef{appearance2/excavator_C_bases-evL1-cgrad-shw}{iter_ms_p50}{77}{27}{3}
\resultdef{appearance2/excavator_C_bases-evL1-cgrad-shw}{iter_ms_p95}{90}{31}{3}
\resultdef{appearance2/excavator_C_bases-evL1-cgrad-shw}{lpips}{0.095}{0.005}{3}
\resultdef{appearance2/excavator_C_bases-evL1-cgrad-shw}{mask_lpips}{0.138}{0.005}{3}
\resultdef{appearance2/excavator_C_bases-evL1-cgrad-shw}{mask_psnr}{26.63}{0.18}{3}
\resultdef{appearance2/excavator_C_bases-evL1-cgrad-shw}{mask_ssim}{0.799}{0.005}{3}
\resultdef{appearance2/excavator_C_bases-evL1-cgrad-shw}{mid_lpips}{0.110}{0.007}{3}
\resultdef{appearance2/excavator_C_bases-evL1-cgrad-shw}{mid_mask_lpips}{0.162}{0.007}{3}
\resultdef{appearance2/excavator_C_bases-evL1-cgrad-shw}{mid_mask_psnr}{25.33}{0.36}{3}
\resultdef{appearance2/excavator_C_bases-evL1-cgrad-shw}{mid_mask_ssim}{0.776}{0.007}{3}
\resultdef{appearance2/excavator_C_bases-evL1-cgrad-shw}{mid_psnr}{30.21}{0.51}{3}
\resultdef{appearance2/excavator_C_bases-evL1-cgrad-shw}{mid_ssim}{0.906}{0.005}{3}
\resultdef{appearance2/excavator_C_bases-evL1-cgrad-shw}{n_dynamic}{38662}{13270}{3}
\resultdef{appearance2/excavator_C_bases-evL1-cgrad-shw}{n_static}{50060}{4370}{3}
\resultdef{appearance2/excavator_C_bases-evL1-cgrad-shw}{psnr}{31.39}{0.32}{3}
\resultdef{appearance2/excavator_C_bases-evL1-cgrad-shw}{ssim}{0.913}{0.003}{3}
\resultdef{appearance2/excavator_C_bases-evL1-cgrad-shw}{train_minutes}{35}{12}{3}
\resultdef{appearance2/excavator_C_bases-evL1-cgrad-shwDC}{iter_ms_p50}{47}{0}{3}
\resultdef{appearance2/excavator_C_bases-evL1-cgrad-shwDC}{iter_ms_p95}{55}{0}{3}
\resultdef{appearance2/excavator_C_bases-evL1-cgrad-shwDC}{lpips}{0.098}{0.003}{3}
\resultdef{appearance2/excavator_C_bases-evL1-cgrad-shwDC}{mask_lpips}{0.143}{0.002}{3}
\resultdef{appearance2/excavator_C_bases-evL1-cgrad-shwDC}{mask_psnr}{26.47}{0.19}{3}
\resultdef{appearance2/excavator_C_bases-evL1-cgrad-shwDC}{mask_ssim}{0.792}{0.002}{3}
\resultdef{appearance2/excavator_C_bases-evL1-cgrad-shwDC}{mid_lpips}{0.112}{0.003}{3}
\resultdef{appearance2/excavator_C_bases-evL1-cgrad-shwDC}{mid_mask_lpips}{0.165}{0.001}{3}
\resultdef{appearance2/excavator_C_bases-evL1-cgrad-shwDC}{mid_mask_psnr}{25.27}{0.09}{3}
\resultdef{appearance2/excavator_C_bases-evL1-cgrad-shwDC}{mid_mask_ssim}{0.770}{0.000}{3}
\resultdef{appearance2/excavator_C_bases-evL1-cgrad-shwDC}{mid_psnr}{30.18}{0.09}{3}
\resultdef{appearance2/excavator_C_bases-evL1-cgrad-shwDC}{mid_ssim}{0.903}{0.001}{3}
\resultdef{appearance2/excavator_C_bases-evL1-cgrad-shwDC}{n_dynamic}{37032}{4641}{3}
\resultdef{appearance2/excavator_C_bases-evL1-cgrad-shwDC}{n_static}{51458}{6700}{3}
\resultdef{appearance2/excavator_C_bases-evL1-cgrad-shwDC}{psnr}{31.24}{0.17}{3}
\resultdef{appearance2/excavator_C_bases-evL1-cgrad-shwDC}{ssim}{0.910}{0.000}{3}
\resultdef{appearance2/excavator_C_bases-evL1-cgrad-shwDC}{train_minutes}{21}{0}{3}
\resultdef{appearance2/excavator_C_bases-evL1-drop10-shwDet}{iter_ms_p50}{98}{2}{3}
\resultdef{appearance2/excavator_C_bases-evL1-drop10-shwDet}{iter_ms_p95}{113}{3}{3}
\resultdef{appearance2/excavator_C_bases-evL1-drop10-shwDet}{lpips}{0.102}{0.002}{3}
\resultdef{appearance2/excavator_C_bases-evL1-drop10-shwDet}{mask_lpips}{0.151}{0.002}{3}
\resultdef{appearance2/excavator_C_bases-evL1-drop10-shwDet}{mask_psnr}{25.68}{0.02}{3}
\resultdef{appearance2/excavator_C_bases-evL1-drop10-shwDet}{mask_ssim}{0.782}{0.000}{3}
\resultdef{appearance2/excavator_C_bases-evL1-drop10-shwDet}{mid_lpips}{0.117}{0.004}{3}
\resultdef{appearance2/excavator_C_bases-evL1-drop10-shwDet}{mid_mask_lpips}{0.175}{0.002}{3}
\resultdef{appearance2/excavator_C_bases-evL1-drop10-shwDet}{mid_mask_psnr}{24.29}{0.16}{3}
\resultdef{appearance2/excavator_C_bases-evL1-drop10-shwDet}{mid_mask_ssim}{0.758}{0.002}{3}
\resultdef{appearance2/excavator_C_bases-evL1-drop10-shwDet}{mid_psnr}{29.32}{0.09}{3}
\resultdef{appearance2/excavator_C_bases-evL1-drop10-shwDet}{mid_ssim}{0.900}{0.000}{3}
\resultdef{appearance2/excavator_C_bases-evL1-drop10-shwDet}{n_dynamic}{36744}{4057}{3}
\resultdef{appearance2/excavator_C_bases-evL1-drop10-shwDet}{n_static}{55298}{4369}{3}
\resultdef{appearance2/excavator_C_bases-evL1-drop10-shwDet}{psnr}{30.53}{0.05}{3}
\resultdef{appearance2/excavator_C_bases-evL1-drop10-shwDet}{ssim}{0.908}{0.000}{3}
\resultdef{appearance2/excavator_C_bases-evL1-drop10-shwDet}{train_minutes}{44}{1}{3}
\resultdef{appearance2/excavator_C_bases-evL1-shwDet}{iter_ms_p50}{96}{1}{3}
\resultdef{appearance2/excavator_C_bases-evL1-shwDet}{iter_ms_p95}{112}{2}{3}
\resultdef{appearance2/excavator_C_bases-evL1-shwDet}{lpips}{0.098}{0.002}{3}
\resultdef{appearance2/excavator_C_bases-evL1-shwDet}{mask_lpips}{0.144}{0.002}{3}
\resultdef{appearance2/excavator_C_bases-evL1-shwDet}{mask_psnr}{26.39}{0.10}{3}
\resultdef{appearance2/excavator_C_bases-evL1-shwDet}{mask_ssim}{0.792}{0.002}{3}
\resultdef{appearance2/excavator_C_bases-evL1-shwDet}{mid_lpips}{0.112}{0.002}{3}
\resultdef{appearance2/excavator_C_bases-evL1-shwDet}{mid_mask_lpips}{0.167}{0.002}{3}
\resultdef{appearance2/excavator_C_bases-evL1-shwDet}{mid_mask_psnr}{25.09}{0.10}{3}
\resultdef{appearance2/excavator_C_bases-evL1-shwDet}{mid_mask_ssim}{0.769}{0.002}{3}
\resultdef{appearance2/excavator_C_bases-evL1-shwDet}{mid_psnr}{30.00}{0.03}{3}
\resultdef{appearance2/excavator_C_bases-evL1-shwDet}{mid_ssim}{0.903}{0.001}{3}
\resultdef{appearance2/excavator_C_bases-evL1-shwDet}{n_dynamic}{35640}{5708}{3}
\resultdef{appearance2/excavator_C_bases-evL1-shwDet}{n_static}{52117}{4465}{3}
\resultdef{appearance2/excavator_C_bases-evL1-shwDet}{psnr}{31.15}{0.09}{3}
\resultdef{appearance2/excavator_C_bases-evL1-shwDet}{ssim}{0.910}{0.001}{3}
\resultdef{appearance2/excavator_C_bases-evL1-shwDet}{train_minutes}{43}{1}{3}
\resultdef{appearance2/jeep_C_bases-evL1-cgrad-drop10-nH3}{iter_ms_p50}{130}{30}{3}
\resultdef{appearance2/jeep_C_bases-evL1-cgrad-drop10-nH3}{iter_ms_p95}{180}{41}{3}
\resultdef{appearance2/jeep_C_bases-evL1-cgrad-drop10-nH3}{lpips}{0.081}{0.003}{3}
\resultdef{appearance2/jeep_C_bases-evL1-cgrad-drop10-nH3}{mask_lpips}{0.198}{0.005}{3}
\resultdef{appearance2/jeep_C_bases-evL1-cgrad-drop10-nH3}{mask_psnr}{23.61}{0.11}{3}
\resultdef{appearance2/jeep_C_bases-evL1-cgrad-drop10-nH3}{mask_ssim}{0.675}{0.003}{3}
\resultdef{appearance2/jeep_C_bases-evL1-cgrad-drop10-nH3}{mid_lpips}{0.085}{0.004}{3}
\resultdef{appearance2/jeep_C_bases-evL1-cgrad-drop10-nH3}{mid_mask_lpips}{0.210}{0.005}{3}
\resultdef{appearance2/jeep_C_bases-evL1-cgrad-drop10-nH3}{mid_mask_psnr}{23.07}{0.07}{3}
\resultdef{appearance2/jeep_C_bases-evL1-cgrad-drop10-nH3}{mid_mask_ssim}{0.659}{0.002}{3}
\resultdef{appearance2/jeep_C_bases-evL1-cgrad-drop10-nH3}{mid_psnr}{28.85}{0.12}{3}
\resultdef{appearance2/jeep_C_bases-evL1-cgrad-drop10-nH3}{mid_ssim}{0.860}{0.001}{3}
\resultdef{appearance2/jeep_C_bases-evL1-cgrad-drop10-nH3}{n_dynamic}{74275}{7649}{3}
\resultdef{appearance2/jeep_C_bases-evL1-cgrad-drop10-nH3}{n_static}{93238}{7969}{3}
\resultdef{appearance2/jeep_C_bases-evL1-cgrad-drop10-nH3}{psnr}{29.36}{0.11}{3}
\resultdef{appearance2/jeep_C_bases-evL1-cgrad-drop10-nH3}{ssim}{0.865}{0.001}{3}
\resultdef{appearance2/jeep_C_bases-evL1-cgrad-drop10-nH3}{train_minutes}{59}{13}{3}
\resultdef{appearance2/jeep_C_bases-evL1-cgrad-drop10-nH3-reg1}{iter_ms_p50}{171}{1}{3}
\resultdef{appearance2/jeep_C_bases-evL1-cgrad-drop10-nH3-reg1}{iter_ms_p95}{234}{11}{3}
\resultdef{appearance2/jeep_C_bases-evL1-cgrad-drop10-nH3-reg1}{lpips}{0.081}{0.001}{3}
\resultdef{appearance2/jeep_C_bases-evL1-cgrad-drop10-nH3-reg1}{mask_lpips}{0.200}{0.003}{3}
\resultdef{appearance2/jeep_C_bases-evL1-cgrad-drop10-nH3-reg1}{mask_psnr}{23.54}{0.05}{3}
\resultdef{appearance2/jeep_C_bases-evL1-cgrad-drop10-nH3-reg1}{mask_ssim}{0.673}{0.001}{3}
\resultdef{appearance2/jeep_C_bases-evL1-cgrad-drop10-nH3-reg1}{mid_lpips}{0.085}{0.002}{3}
\resultdef{appearance2/jeep_C_bases-evL1-cgrad-drop10-nH3-reg1}{mid_mask_lpips}{0.209}{0.004}{3}
\resultdef{appearance2/jeep_C_bases-evL1-cgrad-drop10-nH3-reg1}{mid_mask_psnr}{22.99}{0.01}{3}
\resultdef{appearance2/jeep_C_bases-evL1-cgrad-drop10-nH3-reg1}{mid_mask_ssim}{0.657}{0.003}{3}
\resultdef{appearance2/jeep_C_bases-evL1-cgrad-drop10-nH3-reg1}{mid_psnr}{28.82}{0.06}{3}
\resultdef{appearance2/jeep_C_bases-evL1-cgrad-drop10-nH3-reg1}{mid_ssim}{0.860}{0.001}{3}
\resultdef{appearance2/jeep_C_bases-evL1-cgrad-drop10-nH3-reg1}{n_dynamic}{73315}{3467}{3}
\resultdef{appearance2/jeep_C_bases-evL1-cgrad-drop10-nH3-reg1}{n_static}{95364}{5387}{3}
\resultdef{appearance2/jeep_C_bases-evL1-cgrad-drop10-nH3-reg1}{psnr}{29.30}{0.05}{3}
\resultdef{appearance2/jeep_C_bases-evL1-cgrad-drop10-nH3-reg1}{ssim}{0.865}{0.001}{3}
\resultdef{appearance2/jeep_C_bases-evL1-cgrad-drop10-nH3-reg1}{train_minutes}{78}{1}{3}
\resultdef{appearance2/jeep_C_bases-evL1-cgrad-drop10-shl}{iter_ms_p50}{92}{37}{3}
\resultdef{appearance2/jeep_C_bases-evL1-cgrad-drop10-shl}{iter_ms_p95}{129}{49}{3}
\resultdef{appearance2/jeep_C_bases-evL1-cgrad-drop10-shl}{lpips}{0.081}{0.000}{3}
\resultdef{appearance2/jeep_C_bases-evL1-cgrad-drop10-shl}{mask_lpips}{0.201}{0.004}{3}
\resultdef{appearance2/jeep_C_bases-evL1-cgrad-drop10-shl}{mask_psnr}{23.51}{0.11}{3}
\resultdef{appearance2/jeep_C_bases-evL1-cgrad-drop10-shl}{mask_ssim}{0.671}{0.003}{3}
\resultdef{appearance2/jeep_C_bases-evL1-cgrad-drop10-shl}{mid_lpips}{0.085}{0.001}{3}
\resultdef{appearance2/jeep_C_bases-evL1-cgrad-drop10-shl}{mid_mask_lpips}{0.209}{0.005}{3}
\resultdef{appearance2/jeep_C_bases-evL1-cgrad-drop10-shl}{mid_mask_psnr}{22.98}{0.16}{3}
\resultdef{appearance2/jeep_C_bases-evL1-cgrad-drop10-shl}{mid_mask_ssim}{0.655}{0.002}{3}
\resultdef{appearance2/jeep_C_bases-evL1-cgrad-drop10-shl}{mid_psnr}{28.84}{0.07}{3}
\resultdef{appearance2/jeep_C_bases-evL1-cgrad-drop10-shl}{mid_ssim}{0.860}{0.001}{3}
\resultdef{appearance2/jeep_C_bases-evL1-cgrad-drop10-shl}{n_dynamic}{75498}{2712}{3}
\resultdef{appearance2/jeep_C_bases-evL1-cgrad-drop10-shl}{n_static}{88386}{4046}{3}
\resultdef{appearance2/jeep_C_bases-evL1-cgrad-drop10-shl}{psnr}{29.32}{0.02}{3}
\resultdef{appearance2/jeep_C_bases-evL1-cgrad-drop10-shl}{ssim}{0.864}{0.000}{3}
\resultdef{appearance2/jeep_C_bases-evL1-cgrad-drop10-shl}{train_minutes}{42}{16}{3}
\resultdef{appearance2/jeep_C_bases-evL1-cgrad-drop10-shw}{iter_ms_p50}{89}{21}{3}
\resultdef{appearance2/jeep_C_bases-evL1-cgrad-drop10-shw}{iter_ms_p95}{134}{32}{3}
\resultdef{appearance2/jeep_C_bases-evL1-cgrad-drop10-shw}{lpips}{0.079}{0.000}{3}
\resultdef{appearance2/jeep_C_bases-evL1-cgrad-drop10-shw}{mask_lpips}{0.205}{0.007}{3}
\resultdef{appearance2/jeep_C_bases-evL1-cgrad-drop10-shw}{mask_psnr}{23.49}{0.18}{3}
\resultdef{appearance2/jeep_C_bases-evL1-cgrad-drop10-shw}{mask_ssim}{0.670}{0.005}{3}
\resultdef{appearance2/jeep_C_bases-evL1-cgrad-drop10-shw}{mid_lpips}{0.083}{0.001}{3}
\resultdef{appearance2/jeep_C_bases-evL1-cgrad-drop10-shw}{mid_mask_lpips}{0.212}{0.005}{3}
\resultdef{appearance2/jeep_C_bases-evL1-cgrad-drop10-shw}{mid_mask_psnr}{22.95}{0.17}{3}
\resultdef{appearance2/jeep_C_bases-evL1-cgrad-drop10-shw}{mid_mask_ssim}{0.656}{0.005}{3}
\resultdef{appearance2/jeep_C_bases-evL1-cgrad-drop10-shw}{mid_psnr}{28.82}{0.09}{3}
\resultdef{appearance2/jeep_C_bases-evL1-cgrad-drop10-shw}{mid_ssim}{0.860}{0.001}{3}
\resultdef{appearance2/jeep_C_bases-evL1-cgrad-drop10-shw}{n_dynamic}{75244}{5469}{3}
\resultdef{appearance2/jeep_C_bases-evL1-cgrad-drop10-shw}{n_static}{88633}{1835}{3}
\resultdef{appearance2/jeep_C_bases-evL1-cgrad-drop10-shw}{psnr}{29.31}{0.06}{3}
\resultdef{appearance2/jeep_C_bases-evL1-cgrad-drop10-shw}{ssim}{0.865}{0.000}{3}
\resultdef{appearance2/jeep_C_bases-evL1-cgrad-drop10-shw}{train_minutes}{41}{10}{3}
\resultdef{appearance2/jeep_C_bases-evL1-cgrad-drop10-shw-reg0.1}{iter_ms_p50}{120}{3}{3}
\resultdef{appearance2/jeep_C_bases-evL1-cgrad-drop10-shw-reg0.1}{iter_ms_p95}{176}{4}{3}
\resultdef{appearance2/jeep_C_bases-evL1-cgrad-drop10-shw-reg0.1}{lpips}{0.080}{0.001}{3}
\resultdef{appearance2/jeep_C_bases-evL1-cgrad-drop10-shw-reg0.1}{mask_lpips}{0.199}{0.003}{3}
\resultdef{appearance2/jeep_C_bases-evL1-cgrad-drop10-shw-reg0.1}{mask_psnr}{23.50}{0.17}{3}
\resultdef{appearance2/jeep_C_bases-evL1-cgrad-drop10-shw-reg0.1}{mask_ssim}{0.672}{0.004}{3}
\resultdef{appearance2/jeep_C_bases-evL1-cgrad-drop10-shw-reg0.1}{mid_lpips}{0.083}{0.001}{3}
\resultdef{appearance2/jeep_C_bases-evL1-cgrad-drop10-shw-reg0.1}{mid_mask_lpips}{0.206}{0.002}{3}
\resultdef{appearance2/jeep_C_bases-evL1-cgrad-drop10-shw-reg0.1}{mid_mask_psnr}{23.00}{0.09}{3}
\resultdef{appearance2/jeep_C_bases-evL1-cgrad-drop10-shw-reg0.1}{mid_mask_ssim}{0.658}{0.004}{3}
\resultdef{appearance2/jeep_C_bases-evL1-cgrad-drop10-shw-reg0.1}{mid_psnr}{28.87}{0.03}{3}
\resultdef{appearance2/jeep_C_bases-evL1-cgrad-drop10-shw-reg0.1}{mid_ssim}{0.860}{0.001}{3}
\resultdef{appearance2/jeep_C_bases-evL1-cgrad-drop10-shw-reg0.1}{n_dynamic}{75714}{687}{3}
\resultdef{appearance2/jeep_C_bases-evL1-cgrad-drop10-shw-reg0.1}{n_static}{90270}{1569}{3}
\resultdef{appearance2/jeep_C_bases-evL1-cgrad-drop10-shw-reg0.1}{psnr}{29.31}{0.05}{3}
\resultdef{appearance2/jeep_C_bases-evL1-cgrad-drop10-shw-reg0.1}{ssim}{0.864}{0.000}{3}
\resultdef{appearance2/jeep_C_bases-evL1-cgrad-drop10-shw-reg0.1}{train_minutes}{55}{1}{3}
\resultdef{appearance2/jeep_C_bases-evL1-cgrad-drop10-shw-reg1}{iter_ms_p50}{119}{2}{3}
\resultdef{appearance2/jeep_C_bases-evL1-cgrad-drop10-shw-reg1}{iter_ms_p95}{175}{7}{3}
\resultdef{appearance2/jeep_C_bases-evL1-cgrad-drop10-shw-reg1}{lpips}{0.081}{0.001}{3}
\resultdef{appearance2/jeep_C_bases-evL1-cgrad-drop10-shw-reg1}{mask_lpips}{0.204}{0.000}{3}
\resultdef{appearance2/jeep_C_bases-evL1-cgrad-drop10-shw-reg1}{mask_psnr}{23.42}{0.06}{3}
\resultdef{appearance2/jeep_C_bases-evL1-cgrad-drop10-shw-reg1}{mask_ssim}{0.670}{0.001}{3}
\resultdef{appearance2/jeep_C_bases-evL1-cgrad-drop10-shw-reg1}{mid_lpips}{0.085}{0.001}{3}
\resultdef{appearance2/jeep_C_bases-evL1-cgrad-drop10-shw-reg1}{mid_mask_lpips}{0.212}{0.001}{3}
\resultdef{appearance2/jeep_C_bases-evL1-cgrad-drop10-shw-reg1}{mid_mask_psnr}{22.91}{0.03}{3}
\resultdef{appearance2/jeep_C_bases-evL1-cgrad-drop10-shw-reg1}{mid_mask_ssim}{0.655}{0.001}{3}
\resultdef{appearance2/jeep_C_bases-evL1-cgrad-drop10-shw-reg1}{mid_psnr}{28.84}{0.04}{3}
\resultdef{appearance2/jeep_C_bases-evL1-cgrad-drop10-shw-reg1}{mid_ssim}{0.860}{0.000}{3}
\resultdef{appearance2/jeep_C_bases-evL1-cgrad-drop10-shw-reg1}{n_dynamic}{75079}{436}{3}
\resultdef{appearance2/jeep_C_bases-evL1-cgrad-drop10-shw-reg1}{n_static}{89940}{524}{3}
\resultdef{appearance2/jeep_C_bases-evL1-cgrad-drop10-shw-reg1}{psnr}{29.29}{0.01}{3}
\resultdef{appearance2/jeep_C_bases-evL1-cgrad-drop10-shw-reg1}{ssim}{0.865}{0.000}{3}
\resultdef{appearance2/jeep_C_bases-evL1-cgrad-drop10-shw-reg1}{train_minutes}{55}{1}{3}
\resultdef{appearance2/jeep_C_bases-evL1-cgrad-drop10-shwDC}{iter_ms_p50}{93}{20}{3}
\resultdef{appearance2/jeep_C_bases-evL1-cgrad-drop10-shwDC}{iter_ms_p95}{140}{37}{3}
\resultdef{appearance2/jeep_C_bases-evL1-cgrad-drop10-shwDC}{lpips}{0.082}{0.000}{3}
\resultdef{appearance2/jeep_C_bases-evL1-cgrad-drop10-shwDC}{mask_lpips}{0.200}{0.001}{3}
\resultdef{appearance2/jeep_C_bases-evL1-cgrad-drop10-shwDC}{mask_psnr}{23.49}{0.05}{3}
\resultdef{appearance2/jeep_C_bases-evL1-cgrad-drop10-shwDC}{mask_ssim}{0.673}{0.001}{3}
\resultdef{appearance2/jeep_C_bases-evL1-cgrad-drop10-shwDC}{mid_lpips}{0.085}{0.001}{3}
\resultdef{appearance2/jeep_C_bases-evL1-cgrad-drop10-shwDC}{mid_mask_lpips}{0.211}{0.002}{3}
\resultdef{appearance2/jeep_C_bases-evL1-cgrad-drop10-shwDC}{mid_mask_psnr}{22.97}{0.05}{3}
\resultdef{appearance2/jeep_C_bases-evL1-cgrad-drop10-shwDC}{mid_mask_ssim}{0.658}{0.002}{3}
\resultdef{appearance2/jeep_C_bases-evL1-cgrad-drop10-shwDC}{mid_psnr}{28.72}{0.03}{3}
\resultdef{appearance2/jeep_C_bases-evL1-cgrad-drop10-shwDC}{mid_ssim}{0.860}{0.000}{3}
\resultdef{appearance2/jeep_C_bases-evL1-cgrad-drop10-shwDC}{n_dynamic}{73713}{2756}{3}
\resultdef{appearance2/jeep_C_bases-evL1-cgrad-drop10-shwDC}{n_static}{90006}{3478}{3}
\resultdef{appearance2/jeep_C_bases-evL1-cgrad-drop10-shwDC}{psnr}{29.16}{0.07}{3}
\resultdef{appearance2/jeep_C_bases-evL1-cgrad-drop10-shwDC}{ssim}{0.864}{0.001}{3}
\resultdef{appearance2/jeep_C_bases-evL1-cgrad-drop10-shwDC}{train_minutes}{43}{10}{3}
\resultdef{appearance2/jeep_C_bases-evL1-cgrad-nH3}{iter_ms_p50}{118}{46}{3}
\resultdef{appearance2/jeep_C_bases-evL1-cgrad-nH3}{iter_ms_p95}{162}{62}{3}
\resultdef{appearance2/jeep_C_bases-evL1-cgrad-nH3}{lpips}{0.076}{0.001}{3}
\resultdef{appearance2/jeep_C_bases-evL1-cgrad-nH3}{mask_lpips}{0.177}{0.001}{3}
\resultdef{appearance2/jeep_C_bases-evL1-cgrad-nH3}{mask_psnr}{24.03}{0.15}{3}
\resultdef{appearance2/jeep_C_bases-evL1-cgrad-nH3}{mask_ssim}{0.683}{0.004}{3}
\resultdef{appearance2/jeep_C_bases-evL1-cgrad-nH3}{mid_lpips}{0.079}{0.001}{3}
\resultdef{appearance2/jeep_C_bases-evL1-cgrad-nH3}{mid_mask_lpips}{0.186}{0.003}{3}
\resultdef{appearance2/jeep_C_bases-evL1-cgrad-nH3}{mid_mask_psnr}{23.56}{0.07}{3}
\resultdef{appearance2/jeep_C_bases-evL1-cgrad-nH3}{mid_mask_ssim}{0.670}{0.003}{3}
\resultdef{appearance2/jeep_C_bases-evL1-cgrad-nH3}{mid_psnr}{29.14}{0.03}{3}
\resultdef{appearance2/jeep_C_bases-evL1-cgrad-nH3}{mid_ssim}{0.862}{0.000}{3}
\resultdef{appearance2/jeep_C_bases-evL1-cgrad-nH3}{n_dynamic}{77276}{5597}{3}
\resultdef{appearance2/jeep_C_bases-evL1-cgrad-nH3}{n_static}{87565}{2121}{3}
\resultdef{appearance2/jeep_C_bases-evL1-cgrad-nH3}{psnr}{29.61}{0.06}{3}
\resultdef{appearance2/jeep_C_bases-evL1-cgrad-nH3}{ssim}{0.866}{0.000}{3}
\resultdef{appearance2/jeep_C_bases-evL1-cgrad-nH3}{train_minutes}{54}{21}{3}
\resultdef{appearance2/jeep_C_bases-evL1-cgrad-shl}{iter_ms_p50}{59}{0}{3}
\resultdef{appearance2/jeep_C_bases-evL1-cgrad-shl}{iter_ms_p95}{87}{1}{3}
\resultdef{appearance2/jeep_C_bases-evL1-cgrad-shl}{lpips}{0.075}{0.001}{3}
\resultdef{appearance2/jeep_C_bases-evL1-cgrad-shl}{mask_lpips}{0.175}{0.001}{3}
\resultdef{appearance2/jeep_C_bases-evL1-cgrad-shl}{mask_psnr}{24.01}{0.06}{3}
\resultdef{appearance2/jeep_C_bases-evL1-cgrad-shl}{mask_ssim}{0.682}{0.003}{3}
\resultdef{appearance2/jeep_C_bases-evL1-cgrad-shl}{mid_lpips}{0.078}{0.000}{3}
\resultdef{appearance2/jeep_C_bases-evL1-cgrad-shl}{mid_mask_lpips}{0.184}{0.004}{3}
\resultdef{appearance2/jeep_C_bases-evL1-cgrad-shl}{mid_mask_psnr}{23.51}{0.04}{3}
\resultdef{appearance2/jeep_C_bases-evL1-cgrad-shl}{mid_mask_ssim}{0.668}{0.004}{3}
\resultdef{appearance2/jeep_C_bases-evL1-cgrad-shl}{mid_psnr}{29.06}{0.11}{3}
\resultdef{appearance2/jeep_C_bases-evL1-cgrad-shl}{mid_ssim}{0.861}{0.001}{3}
\resultdef{appearance2/jeep_C_bases-evL1-cgrad-shl}{n_dynamic}{82446}{2666}{3}
\resultdef{appearance2/jeep_C_bases-evL1-cgrad-shl}{n_static}{83931}{5982}{3}
\resultdef{appearance2/jeep_C_bases-evL1-cgrad-shl}{psnr}{29.55}{0.09}{3}
\resultdef{appearance2/jeep_C_bases-evL1-cgrad-shl}{ssim}{0.865}{0.001}{3}
\resultdef{appearance2/jeep_C_bases-evL1-cgrad-shl}{train_minutes}{27}{0}{3}
\resultdef{appearance2/jeep_C_bases-evL1-cgrad-shw}{iter_ms_p50}{100}{1}{3}
\resultdef{appearance2/jeep_C_bases-evL1-cgrad-shw}{iter_ms_p95}{154}{3}{3}
\resultdef{appearance2/jeep_C_bases-evL1-cgrad-shw}{lpips}{0.076}{0.002}{3}
\resultdef{appearance2/jeep_C_bases-evL1-cgrad-shw}{mask_lpips}{0.178}{0.005}{3}
\resultdef{appearance2/jeep_C_bases-evL1-cgrad-shw}{mask_psnr}{24.00}{0.06}{3}
\resultdef{appearance2/jeep_C_bases-evL1-cgrad-shw}{mask_ssim}{0.685}{0.003}{3}
\resultdef{appearance2/jeep_C_bases-evL1-cgrad-shw}{mid_lpips}{0.079}{0.002}{3}
\resultdef{appearance2/jeep_C_bases-evL1-cgrad-shw}{mid_mask_lpips}{0.185}{0.005}{3}
\resultdef{appearance2/jeep_C_bases-evL1-cgrad-shw}{mid_mask_psnr}{23.49}{0.11}{3}
\resultdef{appearance2/jeep_C_bases-evL1-cgrad-shw}{mid_mask_ssim}{0.670}{0.005}{3}
\resultdef{appearance2/jeep_C_bases-evL1-cgrad-shw}{mid_psnr}{29.13}{0.08}{3}
\resultdef{appearance2/jeep_C_bases-evL1-cgrad-shw}{mid_ssim}{0.862}{0.001}{3}
\resultdef{appearance2/jeep_C_bases-evL1-cgrad-shw}{n_dynamic}{75364}{3897}{3}
\resultdef{appearance2/jeep_C_bases-evL1-cgrad-shw}{n_static}{91399}{2928}{3}
\resultdef{appearance2/jeep_C_bases-evL1-cgrad-shw}{psnr}{29.62}{0.07}{3}
\resultdef{appearance2/jeep_C_bases-evL1-cgrad-shw}{ssim}{0.866}{0.001}{3}
\resultdef{appearance2/jeep_C_bases-evL1-cgrad-shw}{train_minutes}{47}{0}{3}
\resultdef{appearance2/jeep_C_bases-evL1-cgrad-shwDC}{iter_ms_p50}{103}{1}{3}
\resultdef{appearance2/jeep_C_bases-evL1-cgrad-shwDC}{iter_ms_p95}{165}{9}{3}
\resultdef{appearance2/jeep_C_bases-evL1-cgrad-shwDC}{lpips}{0.079}{0.002}{3}
\resultdef{appearance2/jeep_C_bases-evL1-cgrad-shwDC}{mask_lpips}{0.187}{0.007}{3}
\resultdef{appearance2/jeep_C_bases-evL1-cgrad-shwDC}{mask_psnr}{23.90}{0.04}{3}
\resultdef{appearance2/jeep_C_bases-evL1-cgrad-shwDC}{mask_ssim}{0.680}{0.001}{3}
\resultdef{appearance2/jeep_C_bases-evL1-cgrad-shwDC}{mid_lpips}{0.082}{0.002}{3}
\resultdef{appearance2/jeep_C_bases-evL1-cgrad-shwDC}{mid_mask_lpips}{0.197}{0.008}{3}
\resultdef{appearance2/jeep_C_bases-evL1-cgrad-shwDC}{mid_mask_psnr}{23.43}{0.06}{3}
\resultdef{appearance2/jeep_C_bases-evL1-cgrad-shwDC}{mid_mask_ssim}{0.666}{0.001}{3}
\resultdef{appearance2/jeep_C_bases-evL1-cgrad-shwDC}{mid_psnr}{29.02}{0.07}{3}
\resultdef{appearance2/jeep_C_bases-evL1-cgrad-shwDC}{mid_ssim}{0.862}{0.000}{3}
\resultdef{appearance2/jeep_C_bases-evL1-cgrad-shwDC}{n_dynamic}{74854}{5200}{3}
\resultdef{appearance2/jeep_C_bases-evL1-cgrad-shwDC}{n_static}{92230}{4058}{3}
\resultdef{appearance2/jeep_C_bases-evL1-cgrad-shwDC}{psnr}{29.47}{0.07}{3}
\resultdef{appearance2/jeep_C_bases-evL1-cgrad-shwDC}{ssim}{0.866}{0.000}{3}
\resultdef{appearance2/jeep_C_bases-evL1-cgrad-shwDC}{train_minutes}{49}{1}{3}
\resultdef{appearance2/jeep_C_bases-evL1-drop10-shwDet}{iter_ms_p50}{103}{1}{3}
\resultdef{appearance2/jeep_C_bases-evL1-drop10-shwDet}{iter_ms_p95}{166}{5}{3}
\resultdef{appearance2/jeep_C_bases-evL1-drop10-shwDet}{lpips}{0.085}{0.001}{3}
\resultdef{appearance2/jeep_C_bases-evL1-drop10-shwDet}{mask_lpips}{0.207}{0.003}{3}
\resultdef{appearance2/jeep_C_bases-evL1-drop10-shwDet}{mask_psnr}{23.39}{0.06}{3}
\resultdef{appearance2/jeep_C_bases-evL1-drop10-shwDet}{mask_ssim}{0.671}{0.002}{3}
\resultdef{appearance2/jeep_C_bases-evL1-drop10-shwDet}{mid_lpips}{0.090}{0.001}{3}
\resultdef{appearance2/jeep_C_bases-evL1-drop10-shwDet}{mid_mask_lpips}{0.218}{0.002}{3}
\resultdef{appearance2/jeep_C_bases-evL1-drop10-shwDet}{mid_mask_psnr}{22.93}{0.04}{3}
\resultdef{appearance2/jeep_C_bases-evL1-drop10-shwDet}{mid_mask_ssim}{0.656}{0.004}{3}
\resultdef{appearance2/jeep_C_bases-evL1-drop10-shwDet}{mid_psnr}{28.49}{0.05}{3}
\resultdef{appearance2/jeep_C_bases-evL1-drop10-shwDet}{mid_ssim}{0.859}{0.001}{3}
\resultdef{appearance2/jeep_C_bases-evL1-drop10-shwDet}{n_dynamic}{71712}{1568}{3}
\resultdef{appearance2/jeep_C_bases-evL1-drop10-shwDet}{n_static}{86635}{2743}{3}
\resultdef{appearance2/jeep_C_bases-evL1-drop10-shwDet}{psnr}{28.94}{0.05}{3}
\resultdef{appearance2/jeep_C_bases-evL1-drop10-shwDet}{ssim}{0.863}{0.001}{3}
\resultdef{appearance2/jeep_C_bases-evL1-drop10-shwDet}{train_minutes}{49}{0}{3}
\resultdef{appearance2/jeep_C_bases-evL1-shwDet}{iter_ms_p50}{103}{3}{3}
\resultdef{appearance2/jeep_C_bases-evL1-shwDet}{iter_ms_p95}{164}{9}{3}
\resultdef{appearance2/jeep_C_bases-evL1-shwDet}{lpips}{0.079}{0.003}{3}
\resultdef{appearance2/jeep_C_bases-evL1-shwDet}{mask_lpips}{0.183}{0.009}{3}
\resultdef{appearance2/jeep_C_bases-evL1-shwDet}{mask_psnr}{23.83}{0.21}{3}
\resultdef{appearance2/jeep_C_bases-evL1-shwDet}{mask_ssim}{0.682}{0.006}{3}
\resultdef{appearance2/jeep_C_bases-evL1-shwDet}{mid_lpips}{0.083}{0.003}{3}
\resultdef{appearance2/jeep_C_bases-evL1-shwDet}{mid_mask_lpips}{0.191}{0.008}{3}
\resultdef{appearance2/jeep_C_bases-evL1-shwDet}{mid_mask_psnr}{23.40}{0.18}{3}
\resultdef{appearance2/jeep_C_bases-evL1-shwDet}{mid_mask_ssim}{0.669}{0.003}{3}
\resultdef{appearance2/jeep_C_bases-evL1-shwDet}{mid_psnr}{28.90}{0.16}{3}
\resultdef{appearance2/jeep_C_bases-evL1-shwDet}{mid_ssim}{0.861}{0.001}{3}
\resultdef{appearance2/jeep_C_bases-evL1-shwDet}{n_dynamic}{76302}{5105}{3}
\resultdef{appearance2/jeep_C_bases-evL1-shwDet}{n_static}{90520}{5616}{3}
\resultdef{appearance2/jeep_C_bases-evL1-shwDet}{psnr}{29.31}{0.17}{3}
\resultdef{appearance2/jeep_C_bases-evL1-shwDet}{ssim}{0.865}{0.001}{3}
\resultdef{appearance2/jeep_C_bases-evL1-shwDet}{train_minutes}{49}{2}{3}
\resultdef{appearance2/sunflower_C_bases-evL1-cgrad-drop10-nH3}{iter_ms_p50}{127}{1}{3}
\resultdef{appearance2/sunflower_C_bases-evL1-cgrad-drop10-nH3}{iter_ms_p95}{141}{1}{3}
\resultdef{appearance2/sunflower_C_bases-evL1-cgrad-drop10-nH3}{lpips}{0.061}{0.002}{3}
\resultdef{appearance2/sunflower_C_bases-evL1-cgrad-drop10-nH3}{mask_lpips}{0.100}{0.003}{3}
\resultdef{appearance2/sunflower_C_bases-evL1-cgrad-drop10-nH3}{mask_psnr}{23.16}{0.16}{3}
\resultdef{appearance2/sunflower_C_bases-evL1-cgrad-drop10-nH3}{mask_ssim}{0.767}{0.003}{3}
\resultdef{appearance2/sunflower_C_bases-evL1-cgrad-drop10-nH3}{mid_lpips}{0.070}{0.002}{3}
\resultdef{appearance2/sunflower_C_bases-evL1-cgrad-drop10-nH3}{mid_mask_lpips}{0.122}{0.003}{3}
\resultdef{appearance2/sunflower_C_bases-evL1-cgrad-drop10-nH3}{mid_mask_psnr}{21.82}{0.08}{3}
\resultdef{appearance2/sunflower_C_bases-evL1-cgrad-drop10-nH3}{mid_mask_ssim}{0.748}{0.001}{3}
\resultdef{appearance2/sunflower_C_bases-evL1-cgrad-drop10-nH3}{mid_psnr}{28.77}{0.10}{3}
\resultdef{appearance2/sunflower_C_bases-evL1-cgrad-drop10-nH3}{mid_ssim}{0.890}{0.000}{3}
\resultdef{appearance2/sunflower_C_bases-evL1-cgrad-drop10-nH3}{n_dynamic}{9310}{1165}{3}
\resultdef{appearance2/sunflower_C_bases-evL1-cgrad-drop10-nH3}{n_static}{120252}{3242}{3}
\resultdef{appearance2/sunflower_C_bases-evL1-cgrad-drop10-nH3}{psnr}{29.61}{0.10}{3}
\resultdef{appearance2/sunflower_C_bases-evL1-cgrad-drop10-nH3}{ssim}{0.893}{0.001}{3}
\resultdef{appearance2/sunflower_C_bases-evL1-cgrad-drop10-nH3}{train_minutes}{56}{0}{3}
\resultdef{appearance2/sunflower_C_bases-evL1-cgrad-drop10-nH3-reg1}{iter_ms_p50}{154}{1}{3}
\resultdef{appearance2/sunflower_C_bases-evL1-cgrad-drop10-nH3-reg1}{iter_ms_p95}{168}{2}{3}
\resultdef{appearance2/sunflower_C_bases-evL1-cgrad-drop10-nH3-reg1}{lpips}{0.064}{0.004}{3}
\resultdef{appearance2/sunflower_C_bases-evL1-cgrad-drop10-nH3-reg1}{mask_lpips}{0.106}{0.012}{3}
\resultdef{appearance2/sunflower_C_bases-evL1-cgrad-drop10-nH3-reg1}{mask_psnr}{23.10}{0.47}{3}
\resultdef{appearance2/sunflower_C_bases-evL1-cgrad-drop10-nH3-reg1}{mask_ssim}{0.765}{0.007}{3}
\resultdef{appearance2/sunflower_C_bases-evL1-cgrad-drop10-nH3-reg1}{mid_lpips}{0.073}{0.005}{3}
\resultdef{appearance2/sunflower_C_bases-evL1-cgrad-drop10-nH3-reg1}{mid_mask_lpips}{0.129}{0.013}{3}
\resultdef{appearance2/sunflower_C_bases-evL1-cgrad-drop10-nH3-reg1}{mid_mask_psnr}{21.73}{0.46}{3}
\resultdef{appearance2/sunflower_C_bases-evL1-cgrad-drop10-nH3-reg1}{mid_mask_ssim}{0.745}{0.007}{3}
\resultdef{appearance2/sunflower_C_bases-evL1-cgrad-drop10-nH3-reg1}{mid_psnr}{28.71}{0.25}{3}
\resultdef{appearance2/sunflower_C_bases-evL1-cgrad-drop10-nH3-reg1}{mid_ssim}{0.889}{0.001}{3}
\resultdef{appearance2/sunflower_C_bases-evL1-cgrad-drop10-nH3-reg1}{n_dynamic}{10083}{1326}{3}
\resultdef{appearance2/sunflower_C_bases-evL1-cgrad-drop10-nH3-reg1}{n_static}{126182}{447}{3}
\resultdef{appearance2/sunflower_C_bases-evL1-cgrad-drop10-nH3-reg1}{psnr}{29.53}{0.25}{3}
\resultdef{appearance2/sunflower_C_bases-evL1-cgrad-drop10-nH3-reg1}{ssim}{0.892}{0.001}{3}
\resultdef{appearance2/sunflower_C_bases-evL1-cgrad-drop10-nH3-reg1}{train_minutes}{67}{1}{3}
\resultdef{appearance2/sunflower_C_bases-evL1-cgrad-drop10-shl}{iter_ms_p50}{109}{19}{3}
\resultdef{appearance2/sunflower_C_bases-evL1-cgrad-drop10-shl}{iter_ms_p95}{123}{15}{3}
\resultdef{appearance2/sunflower_C_bases-evL1-cgrad-drop10-shl}{lpips}{0.057}{0.004}{3}
\resultdef{appearance2/sunflower_C_bases-evL1-cgrad-drop10-shl}{mask_lpips}{0.088}{0.010}{3}
\resultdef{appearance2/sunflower_C_bases-evL1-cgrad-drop10-shl}{mask_psnr}{23.85}{0.41}{3}
\resultdef{appearance2/sunflower_C_bases-evL1-cgrad-drop10-shl}{mask_ssim}{0.776}{0.007}{3}
\resultdef{appearance2/sunflower_C_bases-evL1-cgrad-drop10-shl}{mid_lpips}{0.066}{0.004}{3}
\resultdef{appearance2/sunflower_C_bases-evL1-cgrad-drop10-shl}{mid_mask_lpips}{0.110}{0.009}{3}
\resultdef{appearance2/sunflower_C_bases-evL1-cgrad-drop10-shl}{mid_mask_psnr}{22.22}{0.22}{3}
\resultdef{appearance2/sunflower_C_bases-evL1-cgrad-drop10-shl}{mid_mask_ssim}{0.752}{0.004}{3}
\resultdef{appearance2/sunflower_C_bases-evL1-cgrad-drop10-shl}{mid_psnr}{29.03}{0.14}{3}
\resultdef{appearance2/sunflower_C_bases-evL1-cgrad-drop10-shl}{mid_ssim}{0.890}{0.001}{3}
\resultdef{appearance2/sunflower_C_bases-evL1-cgrad-drop10-shl}{n_dynamic}{10272}{1606}{3}
\resultdef{appearance2/sunflower_C_bases-evL1-cgrad-drop10-shl}{n_static}{121588}{3487}{3}
\resultdef{appearance2/sunflower_C_bases-evL1-cgrad-drop10-shl}{psnr}{29.94}{0.23}{3}
\resultdef{appearance2/sunflower_C_bases-evL1-cgrad-drop10-shl}{ssim}{0.894}{0.001}{3}
\resultdef{appearance2/sunflower_C_bases-evL1-cgrad-drop10-shl}{train_minutes}{48}{8}{3}
\resultdef{appearance2/sunflower_C_bases-evL1-cgrad-drop10-shw}{iter_ms_p50}{88}{8}{3}
\resultdef{appearance2/sunflower_C_bases-evL1-cgrad-drop10-shw}{iter_ms_p95}{103}{7}{3}
\resultdef{appearance2/sunflower_C_bases-evL1-cgrad-drop10-shw}{lpips}{0.056}{0.003}{3}
\resultdef{appearance2/sunflower_C_bases-evL1-cgrad-drop10-shw}{mask_lpips}{0.087}{0.010}{3}
\resultdef{appearance2/sunflower_C_bases-evL1-cgrad-drop10-shw}{mask_psnr}{23.89}{0.38}{3}
\resultdef{appearance2/sunflower_C_bases-evL1-cgrad-drop10-shw}{mask_ssim}{0.776}{0.006}{3}
\resultdef{appearance2/sunflower_C_bases-evL1-cgrad-drop10-shw}{mid_lpips}{0.064}{0.003}{3}
\resultdef{appearance2/sunflower_C_bases-evL1-cgrad-drop10-shw}{mid_mask_lpips}{0.107}{0.010}{3}
\resultdef{appearance2/sunflower_C_bases-evL1-cgrad-drop10-shw}{mid_mask_psnr}{22.40}{0.18}{3}
\resultdef{appearance2/sunflower_C_bases-evL1-cgrad-drop10-shw}{mid_mask_ssim}{0.754}{0.003}{3}
\resultdef{appearance2/sunflower_C_bases-evL1-cgrad-drop10-shw}{mid_psnr}{29.19}{0.10}{3}
\resultdef{appearance2/sunflower_C_bases-evL1-cgrad-drop10-shw}{mid_ssim}{0.891}{0.001}{3}
\resultdef{appearance2/sunflower_C_bases-evL1-cgrad-drop10-shw}{n_dynamic}{9404}{1127}{3}
\resultdef{appearance2/sunflower_C_bases-evL1-cgrad-drop10-shw}{n_static}{120400}{2708}{3}
\resultdef{appearance2/sunflower_C_bases-evL1-cgrad-drop10-shw}{psnr}{30.04}{0.17}{3}
\resultdef{appearance2/sunflower_C_bases-evL1-cgrad-drop10-shw}{ssim}{0.894}{0.001}{3}
\resultdef{appearance2/sunflower_C_bases-evL1-cgrad-drop10-shw}{train_minutes}{39}{4}{3}
\resultdef{appearance2/sunflower_C_bases-evL1-cgrad-drop10-shw-reg0.1}{iter_ms_p50}{110}{1}{3}
\resultdef{appearance2/sunflower_C_bases-evL1-cgrad-drop10-shw-reg0.1}{iter_ms_p95}{123}{2}{3}
\resultdef{appearance2/sunflower_C_bases-evL1-cgrad-drop10-shw-reg0.1}{lpips}{0.062}{0.001}{3}
\resultdef{appearance2/sunflower_C_bases-evL1-cgrad-drop10-shw-reg0.1}{mask_lpips}{0.103}{0.003}{3}
\resultdef{appearance2/sunflower_C_bases-evL1-cgrad-drop10-shw-reg0.1}{mask_psnr}{23.13}{0.18}{3}
\resultdef{appearance2/sunflower_C_bases-evL1-cgrad-drop10-shw-reg0.1}{mask_ssim}{0.766}{0.003}{3}
\resultdef{appearance2/sunflower_C_bases-evL1-cgrad-drop10-shw-reg0.1}{mid_lpips}{0.072}{0.001}{3}
\resultdef{appearance2/sunflower_C_bases-evL1-cgrad-drop10-shw-reg0.1}{mid_mask_lpips}{0.126}{0.003}{3}
\resultdef{appearance2/sunflower_C_bases-evL1-cgrad-drop10-shw-reg0.1}{mid_mask_psnr}{21.78}{0.13}{3}
\resultdef{appearance2/sunflower_C_bases-evL1-cgrad-drop10-shw-reg0.1}{mid_mask_ssim}{0.747}{0.004}{3}
\resultdef{appearance2/sunflower_C_bases-evL1-cgrad-drop10-shw-reg0.1}{mid_psnr}{28.78}{0.07}{3}
\resultdef{appearance2/sunflower_C_bases-evL1-cgrad-drop10-shw-reg0.1}{mid_ssim}{0.890}{0.000}{3}
\resultdef{appearance2/sunflower_C_bases-evL1-cgrad-drop10-shw-reg0.1}{n_dynamic}{8687}{223}{3}
\resultdef{appearance2/sunflower_C_bases-evL1-cgrad-drop10-shw-reg0.1}{n_static}{121269}{4211}{3}
\resultdef{appearance2/sunflower_C_bases-evL1-cgrad-drop10-shw-reg0.1}{psnr}{29.62}{0.06}{3}
\resultdef{appearance2/sunflower_C_bases-evL1-cgrad-drop10-shw-reg0.1}{ssim}{0.893}{0.000}{3}
\resultdef{appearance2/sunflower_C_bases-evL1-cgrad-drop10-shw-reg0.1}{train_minutes}{48}{1}{3}
\resultdef{appearance2/sunflower_C_bases-evL1-cgrad-drop10-shw-reg1}{iter_ms_p50}{110}{2}{3}
\resultdef{appearance2/sunflower_C_bases-evL1-cgrad-drop10-shw-reg1}{iter_ms_p95}{124}{2}{3}
\resultdef{appearance2/sunflower_C_bases-evL1-cgrad-drop10-shw-reg1}{lpips}{0.059}{0.003}{3}
\resultdef{appearance2/sunflower_C_bases-evL1-cgrad-drop10-shw-reg1}{mask_lpips}{0.095}{0.009}{3}
\resultdef{appearance2/sunflower_C_bases-evL1-cgrad-drop10-shw-reg1}{mask_psnr}{23.40}{0.43}{3}
\resultdef{appearance2/sunflower_C_bases-evL1-cgrad-drop10-shw-reg1}{mask_ssim}{0.769}{0.005}{3}
\resultdef{appearance2/sunflower_C_bases-evL1-cgrad-drop10-shw-reg1}{mid_lpips}{0.068}{0.004}{3}
\resultdef{appearance2/sunflower_C_bases-evL1-cgrad-drop10-shw-reg1}{mid_mask_lpips}{0.118}{0.010}{3}
\resultdef{appearance2/sunflower_C_bases-evL1-cgrad-drop10-shw-reg1}{mid_mask_psnr}{21.97}{0.37}{3}
\resultdef{appearance2/sunflower_C_bases-evL1-cgrad-drop10-shw-reg1}{mid_mask_ssim}{0.747}{0.005}{3}
\resultdef{appearance2/sunflower_C_bases-evL1-cgrad-drop10-shw-reg1}{mid_psnr}{28.91}{0.19}{3}
\resultdef{appearance2/sunflower_C_bases-evL1-cgrad-drop10-shw-reg1}{mid_ssim}{0.890}{0.001}{3}
\resultdef{appearance2/sunflower_C_bases-evL1-cgrad-drop10-shw-reg1}{n_dynamic}{9048}{549}{3}
\resultdef{appearance2/sunflower_C_bases-evL1-cgrad-drop10-shw-reg1}{n_static}{121071}{4066}{3}
\resultdef{appearance2/sunflower_C_bases-evL1-cgrad-drop10-shw-reg1}{psnr}{29.78}{0.22}{3}
\resultdef{appearance2/sunflower_C_bases-evL1-cgrad-drop10-shw-reg1}{ssim}{0.893}{0.001}{3}
\resultdef{appearance2/sunflower_C_bases-evL1-cgrad-drop10-shw-reg1}{train_minutes}{48}{1}{3}
\resultdef{appearance2/sunflower_C_bases-evL1-cgrad-drop10-shwDC}{iter_ms_p50}{73}{22}{3}
\resultdef{appearance2/sunflower_C_bases-evL1-cgrad-drop10-shwDC}{iter_ms_p95}{95}{28}{3}
\resultdef{appearance2/sunflower_C_bases-evL1-cgrad-drop10-shwDC}{lpips}{0.067}{0.004}{3}
\resultdef{appearance2/sunflower_C_bases-evL1-cgrad-drop10-shwDC}{mask_lpips}{0.108}{0.007}{3}
\resultdef{appearance2/sunflower_C_bases-evL1-cgrad-drop10-shwDC}{mask_psnr}{22.98}{0.33}{3}
\resultdef{appearance2/sunflower_C_bases-evL1-cgrad-drop10-shwDC}{mask_ssim}{0.762}{0.005}{3}
\resultdef{appearance2/sunflower_C_bases-evL1-cgrad-drop10-shwDC}{mid_lpips}{0.076}{0.003}{3}
\resultdef{appearance2/sunflower_C_bases-evL1-cgrad-drop10-shwDC}{mid_mask_lpips}{0.128}{0.006}{3}
\resultdef{appearance2/sunflower_C_bases-evL1-cgrad-drop10-shwDC}{mid_mask_psnr}{21.71}{0.13}{3}
\resultdef{appearance2/sunflower_C_bases-evL1-cgrad-drop10-shwDC}{mid_mask_ssim}{0.743}{0.002}{3}
\resultdef{appearance2/sunflower_C_bases-evL1-cgrad-drop10-shwDC}{mid_psnr}{28.51}{0.19}{3}
\resultdef{appearance2/sunflower_C_bases-evL1-cgrad-drop10-shwDC}{mid_ssim}{0.887}{0.001}{3}
\resultdef{appearance2/sunflower_C_bases-evL1-cgrad-drop10-shwDC}{n_dynamic}{10520}{1589}{3}
\resultdef{appearance2/sunflower_C_bases-evL1-cgrad-drop10-shwDC}{n_static}{130978}{5775}{3}
\resultdef{appearance2/sunflower_C_bases-evL1-cgrad-drop10-shwDC}{psnr}{29.28}{0.19}{3}
\resultdef{appearance2/sunflower_C_bases-evL1-cgrad-drop10-shwDC}{ssim}{0.891}{0.001}{3}
\resultdef{appearance2/sunflower_C_bases-evL1-cgrad-drop10-shwDC}{train_minutes}{33}{10}{3}
\resultdef{appearance2/sunflower_C_bases-evL1-cgrad-nH3}{iter_ms_p50}{129}{2}{3}
\resultdef{appearance2/sunflower_C_bases-evL1-cgrad-nH3}{iter_ms_p95}{142}{2}{3}
\resultdef{appearance2/sunflower_C_bases-evL1-cgrad-nH3}{lpips}{0.054}{0.001}{3}
\resultdef{appearance2/sunflower_C_bases-evL1-cgrad-nH3}{mask_lpips}{0.084}{0.003}{3}
\resultdef{appearance2/sunflower_C_bases-evL1-cgrad-nH3}{mask_psnr}{24.68}{0.06}{3}
\resultdef{appearance2/sunflower_C_bases-evL1-cgrad-nH3}{mask_ssim}{0.791}{0.001}{3}
\resultdef{appearance2/sunflower_C_bases-evL1-cgrad-nH3}{mid_lpips}{0.059}{0.001}{3}
\resultdef{appearance2/sunflower_C_bases-evL1-cgrad-nH3}{mid_mask_lpips}{0.097}{0.002}{3}
\resultdef{appearance2/sunflower_C_bases-evL1-cgrad-nH3}{mid_mask_psnr}{23.66}{0.14}{3}
\resultdef{appearance2/sunflower_C_bases-evL1-cgrad-nH3}{mid_mask_ssim}{0.778}{0.001}{3}
\resultdef{appearance2/sunflower_C_bases-evL1-cgrad-nH3}{mid_psnr}{30.01}{0.04}{3}
\resultdef{appearance2/sunflower_C_bases-evL1-cgrad-nH3}{mid_ssim}{0.894}{0.000}{3}
\resultdef{appearance2/sunflower_C_bases-evL1-cgrad-nH3}{n_dynamic}{10697}{2241}{3}
\resultdef{appearance2/sunflower_C_bases-evL1-cgrad-nH3}{n_static}{119993}{2843}{3}
\resultdef{appearance2/sunflower_C_bases-evL1-cgrad-nH3}{psnr}{30.51}{0.01}{3}
\resultdef{appearance2/sunflower_C_bases-evL1-cgrad-nH3}{ssim}{0.896}{0.000}{3}
\resultdef{appearance2/sunflower_C_bases-evL1-cgrad-nH3}{train_minutes}{57}{1}{3}
\resultdef{appearance2/sunflower_C_bases-evL1-cgrad-shl}{iter_ms_p50}{120}{2}{3}
\resultdef{appearance2/sunflower_C_bases-evL1-cgrad-shl}{iter_ms_p95}{134}{2}{3}
\resultdef{appearance2/sunflower_C_bases-evL1-cgrad-shl}{lpips}{0.052}{0.005}{3}
\resultdef{appearance2/sunflower_C_bases-evL1-cgrad-shl}{mask_lpips}{0.080}{0.013}{3}
\resultdef{appearance2/sunflower_C_bases-evL1-cgrad-shl}{mask_psnr}{24.86}{0.76}{3}
\resultdef{appearance2/sunflower_C_bases-evL1-cgrad-shl}{mask_ssim}{0.796}{0.010}{3}
\resultdef{appearance2/sunflower_C_bases-evL1-cgrad-shl}{mid_lpips}{0.058}{0.006}{3}
\resultdef{appearance2/sunflower_C_bases-evL1-cgrad-shl}{mid_mask_lpips}{0.093}{0.014}{3}
\resultdef{appearance2/sunflower_C_bases-evL1-cgrad-shl}{mid_mask_psnr}{23.84}{0.62}{3}
\resultdef{appearance2/sunflower_C_bases-evL1-cgrad-shl}{mid_mask_ssim}{0.783}{0.009}{3}
\resultdef{appearance2/sunflower_C_bases-evL1-cgrad-shl}{mid_psnr}{30.07}{0.37}{3}
\resultdef{appearance2/sunflower_C_bases-evL1-cgrad-shl}{mid_ssim}{0.895}{0.002}{3}
\resultdef{appearance2/sunflower_C_bases-evL1-cgrad-shl}{n_dynamic}{8583}{1057}{3}
\resultdef{appearance2/sunflower_C_bases-evL1-cgrad-shl}{n_static}{120221}{2862}{3}
\resultdef{appearance2/sunflower_C_bases-evL1-cgrad-shl}{psnr}{30.61}{0.38}{3}
\resultdef{appearance2/sunflower_C_bases-evL1-cgrad-shl}{ssim}{0.897}{0.002}{3}
\resultdef{appearance2/sunflower_C_bases-evL1-cgrad-shl}{train_minutes}{53}{1}{3}
\resultdef{appearance2/sunflower_C_bases-evL1-cgrad-shw}{iter_ms_p50}{77}{26}{3}
\resultdef{appearance2/sunflower_C_bases-evL1-cgrad-shw}{iter_ms_p95}{89}{31}{3}
\resultdef{appearance2/sunflower_C_bases-evL1-cgrad-shw}{lpips}{0.051}{0.004}{3}
\resultdef{appearance2/sunflower_C_bases-evL1-cgrad-shw}{mask_lpips}{0.075}{0.011}{3}
\resultdef{appearance2/sunflower_C_bases-evL1-cgrad-shw}{mask_psnr}{25.23}{0.52}{3}
\resultdef{appearance2/sunflower_C_bases-evL1-cgrad-shw}{mask_ssim}{0.798}{0.009}{3}
\resultdef{appearance2/sunflower_C_bases-evL1-cgrad-shw}{mid_lpips}{0.056}{0.004}{3}
\resultdef{appearance2/sunflower_C_bases-evL1-cgrad-shw}{mid_mask_lpips}{0.088}{0.011}{3}
\resultdef{appearance2/sunflower_C_bases-evL1-cgrad-shw}{mid_mask_psnr}{24.14}{0.36}{3}
\resultdef{appearance2/sunflower_C_bases-evL1-cgrad-shw}{mid_mask_ssim}{0.784}{0.007}{3}
\resultdef{appearance2/sunflower_C_bases-evL1-cgrad-shw}{mid_psnr}{30.21}{0.18}{3}
\resultdef{appearance2/sunflower_C_bases-evL1-cgrad-shw}{mid_ssim}{0.895}{0.001}{3}
\resultdef{appearance2/sunflower_C_bases-evL1-cgrad-shw}{n_dynamic}{10155}{1392}{3}
\resultdef{appearance2/sunflower_C_bases-evL1-cgrad-shw}{n_static}{116016}{6019}{3}
\resultdef{appearance2/sunflower_C_bases-evL1-cgrad-shw}{psnr}{30.75}{0.23}{3}
\resultdef{appearance2/sunflower_C_bases-evL1-cgrad-shw}{ssim}{0.897}{0.001}{3}
\resultdef{appearance2/sunflower_C_bases-evL1-cgrad-shw}{train_minutes}{34}{12}{3}
\resultdef{appearance2/sunflower_C_bases-evL1-cgrad-shwDC}{iter_ms_p50}{80}{28}{3}
\resultdef{appearance2/sunflower_C_bases-evL1-cgrad-shwDC}{iter_ms_p95}{91}{32}{3}
\resultdef{appearance2/sunflower_C_bases-evL1-cgrad-shwDC}{lpips}{0.056}{0.006}{3}
\resultdef{appearance2/sunflower_C_bases-evL1-cgrad-shwDC}{mask_lpips}{0.085}{0.017}{3}
\resultdef{appearance2/sunflower_C_bases-evL1-cgrad-shwDC}{mask_psnr}{24.58}{0.87}{3}
\resultdef{appearance2/sunflower_C_bases-evL1-cgrad-shwDC}{mask_ssim}{0.790}{0.013}{3}
\resultdef{appearance2/sunflower_C_bases-evL1-cgrad-shwDC}{mid_lpips}{0.062}{0.008}{3}
\resultdef{appearance2/sunflower_C_bases-evL1-cgrad-shwDC}{mid_mask_lpips}{0.099}{0.020}{3}
\resultdef{appearance2/sunflower_C_bases-evL1-cgrad-shwDC}{mid_mask_psnr}{23.58}{0.84}{3}
\resultdef{appearance2/sunflower_C_bases-evL1-cgrad-shwDC}{mid_mask_ssim}{0.777}{0.013}{3}
\resultdef{appearance2/sunflower_C_bases-evL1-cgrad-shwDC}{mid_psnr}{29.85}{0.47}{3}
\resultdef{appearance2/sunflower_C_bases-evL1-cgrad-shwDC}{mid_ssim}{0.893}{0.002}{3}
\resultdef{appearance2/sunflower_C_bases-evL1-cgrad-shwDC}{n_dynamic}{10006}{1611}{3}
\resultdef{appearance2/sunflower_C_bases-evL1-cgrad-shwDC}{n_static}{123757}{5757}{3}
\resultdef{appearance2/sunflower_C_bases-evL1-cgrad-shwDC}{psnr}{30.39}{0.45}{3}
\resultdef{appearance2/sunflower_C_bases-evL1-cgrad-shwDC}{ssim}{0.895}{0.002}{3}
\resultdef{appearance2/sunflower_C_bases-evL1-cgrad-shwDC}{train_minutes}{36}{13}{3}
\resultdef{appearance2/sunflower_C_bases-evL1-drop10-shwDet}{iter_ms_p50}{99}{2}{3}
\resultdef{appearance2/sunflower_C_bases-evL1-drop10-shwDet}{iter_ms_p95}{114}{3}{3}
\resultdef{appearance2/sunflower_C_bases-evL1-drop10-shwDet}{lpips}{0.062}{0.002}{3}
\resultdef{appearance2/sunflower_C_bases-evL1-drop10-shwDet}{mask_lpips}{0.100}{0.007}{3}
\resultdef{appearance2/sunflower_C_bases-evL1-drop10-shwDet}{mask_psnr}{23.40}{0.35}{3}
\resultdef{appearance2/sunflower_C_bases-evL1-drop10-shwDet}{mask_ssim}{0.768}{0.005}{3}
\resultdef{appearance2/sunflower_C_bases-evL1-drop10-shwDet}{mid_lpips}{0.072}{0.003}{3}
\resultdef{appearance2/sunflower_C_bases-evL1-drop10-shwDet}{mid_mask_lpips}{0.123}{0.008}{3}
\resultdef{appearance2/sunflower_C_bases-evL1-drop10-shwDet}{mid_mask_psnr}{21.88}{0.32}{3}
\resultdef{appearance2/sunflower_C_bases-evL1-drop10-shwDet}{mid_mask_ssim}{0.746}{0.004}{3}
\resultdef{appearance2/sunflower_C_bases-evL1-drop10-shwDet}{mid_psnr}{28.56}{0.09}{3}
\resultdef{appearance2/sunflower_C_bases-evL1-drop10-shwDet}{mid_ssim}{0.887}{0.000}{3}
\resultdef{appearance2/sunflower_C_bases-evL1-drop10-shwDet}{n_dynamic}{9650}{991}{3}
\resultdef{appearance2/sunflower_C_bases-evL1-drop10-shwDet}{n_static}{125856}{1863}{3}
\resultdef{appearance2/sunflower_C_bases-evL1-drop10-shwDet}{psnr}{29.43}{0.09}{3}
\resultdef{appearance2/sunflower_C_bases-evL1-drop10-shwDet}{ssim}{0.890}{0.000}{3}
\resultdef{appearance2/sunflower_C_bases-evL1-drop10-shwDet}{train_minutes}{44}{1}{3}
\resultdef{appearance2/sunflower_C_bases-evL1-shwDet}{iter_ms_p50}{97}{1}{3}
\resultdef{appearance2/sunflower_C_bases-evL1-shwDet}{iter_ms_p95}{112}{3}{3}
\resultdef{appearance2/sunflower_C_bases-evL1-shwDet}{lpips}{0.058}{0.002}{3}
\resultdef{appearance2/sunflower_C_bases-evL1-shwDet}{mask_lpips}{0.091}{0.008}{3}
\resultdef{appearance2/sunflower_C_bases-evL1-shwDet}{mask_psnr}{24.25}{0.50}{3}
\resultdef{appearance2/sunflower_C_bases-evL1-shwDet}{mask_ssim}{0.783}{0.009}{3}
\resultdef{appearance2/sunflower_C_bases-evL1-shwDet}{mid_lpips}{0.064}{0.002}{3}
\resultdef{appearance2/sunflower_C_bases-evL1-shwDet}{mid_mask_lpips}{0.104}{0.011}{3}
\resultdef{appearance2/sunflower_C_bases-evL1-shwDet}{mid_mask_psnr}{23.31}{0.62}{3}
\resultdef{appearance2/sunflower_C_bases-evL1-shwDet}{mid_mask_ssim}{0.770}{0.010}{3}
\resultdef{appearance2/sunflower_C_bases-evL1-shwDet}{mid_psnr}{29.65}{0.23}{3}
\resultdef{appearance2/sunflower_C_bases-evL1-shwDet}{mid_ssim}{0.892}{0.001}{3}
\resultdef{appearance2/sunflower_C_bases-evL1-shwDet}{n_dynamic}{8926}{299}{3}
\resultdef{appearance2/sunflower_C_bases-evL1-shwDet}{n_static}{128033}{7138}{3}
\resultdef{appearance2/sunflower_C_bases-evL1-shwDet}{psnr}{30.16}{0.20}{3}
\resultdef{appearance2/sunflower_C_bases-evL1-shwDet}{ssim}{0.894}{0.001}{3}
\resultdef{appearance2/sunflower_C_bases-evL1-shwDet}{train_minutes}{43}{1}{3}
\resultdef{base_edmcgs/bird_C}{iter_ms_p50}{31}{1}{2}
\resultdef{base_edmcgs/bird_C}{iter_ms_p95}{71}{3}{2}
\resultdef{base_edmcgs/bird_C}{lpips}{0.093}{0.008}{2}
\resultdef{base_edmcgs/bird_C}{mask_lpips}{0.245}{0.012}{2}
\resultdef{base_edmcgs/bird_C}{mask_psnr}{22.72}{0.00}{2}
\resultdef{base_edmcgs/bird_C}{mask_ssim}{0.736}{0.003}{2}
\resultdef{base_edmcgs/bird_C}{mid_lpips}{0.098}{0.008}{2}
\resultdef{base_edmcgs/bird_C}{mid_mask_lpips}{0.266}{0.012}{2}
\resultdef{base_edmcgs/bird_C}{mid_mask_psnr}{21.16}{0.01}{2}
\resultdef{base_edmcgs/bird_C}{mid_mask_ssim}{0.718}{0.003}{2}
\resultdef{base_edmcgs/bird_C}{mid_psnr}{29.40}{0.18}{2}
\resultdef{base_edmcgs/bird_C}{mid_ssim}{0.894}{0.004}{2}
\resultdef{base_edmcgs/bird_C}{n_dynamic}{7943}{3}{2}
\resultdef{base_edmcgs/bird_C}{n_static}{0}{0}{2}
\resultdef{base_edmcgs/bird_C}{psnr}{30.65}{0.24}{2}
\resultdef{base_edmcgs/bird_C}{ssim}{0.897}{0.004}{2}
\resultdef{base_edmcgs/bird_C}{train_minutes}{27}{1}{2}
\resultdef{base_edmcgs/bird_C_allev}{iter_ms_p50}{30}{}{1}
\resultdef{base_edmcgs/bird_C_allev}{iter_ms_p95}{70}{}{1}
\resultdef{base_edmcgs/bird_C_allev}{lpips}{0.088}{}{1}
\resultdef{base_edmcgs/bird_C_allev}{mask_lpips}{0.246}{}{1}
\resultdef{base_edmcgs/bird_C_allev}{mask_psnr}{22.74}{}{1}
\resultdef{base_edmcgs/bird_C_allev}{mask_ssim}{0.736}{}{1}
\resultdef{base_edmcgs/bird_C_allev}{mid_lpips}{0.092}{}{1}
\resultdef{base_edmcgs/bird_C_allev}{mid_mask_lpips}{0.262}{}{1}
\resultdef{base_edmcgs/bird_C_allev}{mid_mask_psnr}{21.37}{}{1}
\resultdef{base_edmcgs/bird_C_allev}{mid_mask_ssim}{0.721}{}{1}
\resultdef{base_edmcgs/bird_C_allev}{mid_psnr}{29.67}{}{1}
\resultdef{base_edmcgs/bird_C_allev}{mid_ssim}{0.898}{}{1}
\resultdef{base_edmcgs/bird_C_allev}{n_dynamic}{8054}{}{1}
\resultdef{base_edmcgs/bird_C_allev}{n_static}{0}{}{1}
\resultdef{base_edmcgs/bird_C_allev}{psnr}{30.81}{}{1}
\resultdef{base_edmcgs/bird_C_allev}{ssim}{0.900}{}{1}
\resultdef{base_edmcgs/bird_C_allev}{train_minutes}{26}{}{1}
\resultdef{base_edmcgs/bird_D}{iter_ms_p50}{30}{}{1}
\resultdef{base_edmcgs/bird_D}{iter_ms_p95}{68}{}{1}
\resultdef{base_edmcgs/bird_D}{lpips}{0.102}{}{1}
\resultdef{base_edmcgs/bird_D}{mask_lpips}{0.259}{}{1}
\resultdef{base_edmcgs/bird_D}{mask_psnr}{20.00}{}{1}
\resultdef{base_edmcgs/bird_D}{mask_ssim}{0.687}{}{1}
\resultdef{base_edmcgs/bird_D}{mid_lpips}{0.123}{}{1}
\resultdef{base_edmcgs/bird_D}{mid_mask_lpips}{0.310}{}{1}
\resultdef{base_edmcgs/bird_D}{mid_mask_psnr}{18.75}{}{1}
\resultdef{base_edmcgs/bird_D}{mid_mask_ssim}{0.682}{}{1}
\resultdef{base_edmcgs/bird_D}{mid_psnr}{25.98}{}{1}
\resultdef{base_edmcgs/bird_D}{mid_ssim}{0.877}{}{1}
\resultdef{base_edmcgs/bird_D}{n_dynamic}{10334}{}{1}
\resultdef{base_edmcgs/bird_D}{n_static}{0}{}{1}
\resultdef{base_edmcgs/bird_D}{psnr}{27.65}{}{1}
\resultdef{base_edmcgs/bird_D}{ssim}{0.884}{}{1}
\resultdef{base_edmcgs/bird_D}{train_minutes}{26}{}{1}
\resultdef{base_edmcgs/bird_D_allev}{iter_ms_p50}{22}{}{1}
\resultdef{base_edmcgs/bird_D_allev}{iter_ms_p95}{49}{}{1}
\resultdef{base_edmcgs/bird_D_allev}{lpips}{0.102}{}{1}
\resultdef{base_edmcgs/bird_D_allev}{mask_lpips}{0.250}{}{1}
\resultdef{base_edmcgs/bird_D_allev}{mask_psnr}{20.19}{}{1}
\resultdef{base_edmcgs/bird_D_allev}{mask_ssim}{0.683}{}{1}
\resultdef{base_edmcgs/bird_D_allev}{mid_lpips}{0.124}{}{1}
\resultdef{base_edmcgs/bird_D_allev}{mid_mask_lpips}{0.303}{}{1}
\resultdef{base_edmcgs/bird_D_allev}{mid_mask_psnr}{19.00}{}{1}
\resultdef{base_edmcgs/bird_D_allev}{mid_mask_ssim}{0.677}{}{1}
\resultdef{base_edmcgs/bird_D_allev}{mid_psnr}{25.93}{}{1}
\resultdef{base_edmcgs/bird_D_allev}{mid_ssim}{0.872}{}{1}
\resultdef{base_edmcgs/bird_D_allev}{n_dynamic}{12908}{}{1}
\resultdef{base_edmcgs/bird_D_allev}{n_static}{0}{}{1}
\resultdef{base_edmcgs/bird_D_allev}{psnr}{27.65}{}{1}
\resultdef{base_edmcgs/bird_D_allev}{ssim}{0.881}{}{1}
\resultdef{base_edmcgs/bird_D_allev}{train_minutes}{19}{}{1}
\resultdef{base_edmcgs/excavator_C}{iter_ms_p50}{31}{1}{2}
\resultdef{base_edmcgs/excavator_C}{iter_ms_p95}{71}{0}{2}
\resultdef{base_edmcgs/excavator_C}{lpips}{0.159}{0.005}{2}
\resultdef{base_edmcgs/excavator_C}{mask_lpips}{0.249}{0.006}{2}
\resultdef{base_edmcgs/excavator_C}{mask_psnr}{22.65}{0.30}{2}
\resultdef{base_edmcgs/excavator_C}{mask_ssim}{0.725}{0.007}{2}
\resultdef{base_edmcgs/excavator_C}{mid_lpips}{0.167}{0.004}{2}
\resultdef{base_edmcgs/excavator_C}{mid_mask_lpips}{0.263}{0.005}{2}
\resultdef{base_edmcgs/excavator_C}{mid_mask_psnr}{21.57}{0.25}{2}
\resultdef{base_edmcgs/excavator_C}{mid_mask_ssim}{0.709}{0.006}{2}
\resultdef{base_edmcgs/excavator_C}{mid_psnr}{27.02}{0.18}{2}
\resultdef{base_edmcgs/excavator_C}{mid_ssim}{0.884}{0.002}{2}
\resultdef{base_edmcgs/excavator_C}{n_dynamic}{7415}{191}{2}
\resultdef{base_edmcgs/excavator_C}{n_static}{0}{0}{2}
\resultdef{base_edmcgs/excavator_C}{psnr}{28.03}{0.25}{2}
\resultdef{base_edmcgs/excavator_C}{ssim}{0.889}{0.002}{2}
\resultdef{base_edmcgs/excavator_C}{train_minutes}{27}{0}{2}
\resultdef{base_edmcgs/excavator_C_allev}{iter_ms_p50}{23}{}{1}
\resultdef{base_edmcgs/excavator_C_allev}{iter_ms_p95}{54}{}{1}
\resultdef{base_edmcgs/excavator_C_allev}{lpips}{0.189}{}{1}
\resultdef{base_edmcgs/excavator_C_allev}{mask_lpips}{0.297}{}{1}
\resultdef{base_edmcgs/excavator_C_allev}{mask_psnr}{21.92}{}{1}
\resultdef{base_edmcgs/excavator_C_allev}{mask_ssim}{0.702}{}{1}
\resultdef{base_edmcgs/excavator_C_allev}{mid_lpips}{0.195}{}{1}
\resultdef{base_edmcgs/excavator_C_allev}{mid_mask_lpips}{0.307}{}{1}
\resultdef{base_edmcgs/excavator_C_allev}{mid_mask_psnr}{21.20}{}{1}
\resultdef{base_edmcgs/excavator_C_allev}{mid_mask_ssim}{0.690}{}{1}
\resultdef{base_edmcgs/excavator_C_allev}{mid_psnr}{26.69}{}{1}
\resultdef{base_edmcgs/excavator_C_allev}{mid_ssim}{0.876}{}{1}
\resultdef{base_edmcgs/excavator_C_allev}{n_dynamic}{6108}{}{1}
\resultdef{base_edmcgs/excavator_C_allev}{n_static}{0}{}{1}
\resultdef{base_edmcgs/excavator_C_allev}{psnr}{27.42}{}{1}
\resultdef{base_edmcgs/excavator_C_allev}{ssim}{0.880}{}{1}
\resultdef{base_edmcgs/excavator_C_allev}{train_minutes}{20}{}{1}
\resultdef{base_edmcgs/excavator_D}{iter_ms_p50}{33}{}{1}
\resultdef{base_edmcgs/excavator_D}{iter_ms_p95}{77}{}{1}
\resultdef{base_edmcgs/excavator_D}{lpips}{0.220}{}{1}
\resultdef{base_edmcgs/excavator_D}{mask_lpips}{0.332}{}{1}
\resultdef{base_edmcgs/excavator_D}{mask_psnr}{19.36}{}{1}
\resultdef{base_edmcgs/excavator_D}{mask_ssim}{0.650}{}{1}
\resultdef{base_edmcgs/excavator_D}{mid_lpips}{0.255}{}{1}
\resultdef{base_edmcgs/excavator_D}{mid_mask_lpips}{0.384}{}{1}
\resultdef{base_edmcgs/excavator_D}{mid_mask_psnr}{17.55}{}{1}
\resultdef{base_edmcgs/excavator_D}{mid_mask_ssim}{0.623}{}{1}
\resultdef{base_edmcgs/excavator_D}{mid_psnr}{22.58}{}{1}
\resultdef{base_edmcgs/excavator_D}{mid_ssim}{0.842}{}{1}
\resultdef{base_edmcgs/excavator_D}{n_dynamic}{6343}{}{1}
\resultdef{base_edmcgs/excavator_D}{n_static}{0}{}{1}
\resultdef{base_edmcgs/excavator_D}{psnr}{24.44}{}{1}
\resultdef{base_edmcgs/excavator_D}{ssim}{0.855}{}{1}
\resultdef{base_edmcgs/excavator_D}{train_minutes}{28}{}{1}
\resultdef{base_edmcgs/excavator_D_allev}{iter_ms_p50}{23}{}{1}
\resultdef{base_edmcgs/excavator_D_allev}{iter_ms_p95}{52}{}{1}
\resultdef{base_edmcgs/excavator_D_allev}{lpips}{0.225}{}{1}
\resultdef{base_edmcgs/excavator_D_allev}{mask_lpips}{0.346}{}{1}
\resultdef{base_edmcgs/excavator_D_allev}{mask_psnr}{19.10}{}{1}
\resultdef{base_edmcgs/excavator_D_allev}{mask_ssim}{0.640}{}{1}
\resultdef{base_edmcgs/excavator_D_allev}{mid_lpips}{0.254}{}{1}
\resultdef{base_edmcgs/excavator_D_allev}{mid_mask_lpips}{0.392}{}{1}
\resultdef{base_edmcgs/excavator_D_allev}{mid_mask_psnr}{17.42}{}{1}
\resultdef{base_edmcgs/excavator_D_allev}{mid_mask_ssim}{0.616}{}{1}
\resultdef{base_edmcgs/excavator_D_allev}{mid_psnr}{22.82}{}{1}
\resultdef{base_edmcgs/excavator_D_allev}{mid_ssim}{0.844}{}{1}
\resultdef{base_edmcgs/excavator_D_allev}{n_dynamic}{5855}{}{1}
\resultdef{base_edmcgs/excavator_D_allev}{n_static}{0}{}{1}
\resultdef{base_edmcgs/excavator_D_allev}{psnr}{24.55}{}{1}
\resultdef{base_edmcgs/excavator_D_allev}{ssim}{0.856}{}{1}
\resultdef{base_edmcgs/excavator_D_allev}{train_minutes}{20}{}{1}
\resultdef{base_edmcgs/jeep_C}{iter_ms_p50}{33}{2}{2}
\resultdef{base_edmcgs/jeep_C}{iter_ms_p95}{79}{4}{2}
\resultdef{base_edmcgs/jeep_C}{lpips}{0.164}{0.011}{2}
\resultdef{base_edmcgs/jeep_C}{mask_lpips}{0.387}{0.019}{2}
\resultdef{base_edmcgs/jeep_C}{mask_psnr}{21.04}{0.60}{2}
\resultdef{base_edmcgs/jeep_C}{mask_ssim}{0.592}{0.020}{2}
\resultdef{base_edmcgs/jeep_C}{mid_lpips}{0.167}{0.010}{2}
\resultdef{base_edmcgs/jeep_C}{mid_mask_lpips}{0.394}{0.018}{2}
\resultdef{base_edmcgs/jeep_C}{mid_mask_psnr}{20.53}{0.61}{2}
\resultdef{base_edmcgs/jeep_C}{mid_mask_ssim}{0.578}{0.022}{2}
\resultdef{base_edmcgs/jeep_C}{mid_psnr}{26.15}{0.27}{2}
\resultdef{base_edmcgs/jeep_C}{mid_ssim}{0.839}{0.005}{2}
\resultdef{base_edmcgs/jeep_C}{n_dynamic}{6097}{795}{2}
\resultdef{base_edmcgs/jeep_C}{n_static}{0}{0}{2}
\resultdef{base_edmcgs/jeep_C}{psnr}{26.61}{0.28}{2}
\resultdef{base_edmcgs/jeep_C}{ssim}{0.843}{0.005}{2}
\resultdef{base_edmcgs/jeep_C}{train_minutes}{29}{1}{2}
\resultdef{base_edmcgs/jeep_C_allev}{iter_ms_p50}{32}{}{1}
\resultdef{base_edmcgs/jeep_C_allev}{iter_ms_p95}{76}{}{1}
\resultdef{base_edmcgs/jeep_C_allev}{lpips}{0.148}{}{1}
\resultdef{base_edmcgs/jeep_C_allev}{mask_lpips}{0.382}{}{1}
\resultdef{base_edmcgs/jeep_C_allev}{mask_psnr}{21.16}{}{1}
\resultdef{base_edmcgs/jeep_C_allev}{mask_ssim}{0.594}{}{1}
\resultdef{base_edmcgs/jeep_C_allev}{mid_lpips}{0.150}{}{1}
\resultdef{base_edmcgs/jeep_C_allev}{mid_mask_lpips}{0.387}{}{1}
\resultdef{base_edmcgs/jeep_C_allev}{mid_mask_psnr}{20.67}{}{1}
\resultdef{base_edmcgs/jeep_C_allev}{mid_mask_ssim}{0.579}{}{1}
\resultdef{base_edmcgs/jeep_C_allev}{mid_psnr}{26.69}{}{1}
\resultdef{base_edmcgs/jeep_C_allev}{mid_ssim}{0.846}{}{1}
\resultdef{base_edmcgs/jeep_C_allev}{n_dynamic}{6772}{}{1}
\resultdef{base_edmcgs/jeep_C_allev}{n_static}{0}{}{1}
\resultdef{base_edmcgs/jeep_C_allev}{psnr}{27.17}{}{1}
\resultdef{base_edmcgs/jeep_C_allev}{ssim}{0.850}{}{1}
\resultdef{base_edmcgs/jeep_C_allev}{train_minutes}{28}{}{1}
\resultdef{base_edmcgs/jeep_D}{iter_ms_p50}{23}{}{1}
\resultdef{base_edmcgs/jeep_D}{iter_ms_p95}{55}{}{1}
\resultdef{base_edmcgs/jeep_D}{lpips}{0.207}{}{1}
\resultdef{base_edmcgs/jeep_D}{mask_lpips}{0.419}{}{1}
\resultdef{base_edmcgs/jeep_D}{mask_psnr}{18.85}{}{1}
\resultdef{base_edmcgs/jeep_D}{mask_ssim}{0.525}{}{1}
\resultdef{base_edmcgs/jeep_D}{mid_lpips}{0.219}{}{1}
\resultdef{base_edmcgs/jeep_D}{mid_mask_lpips}{0.453}{}{1}
\resultdef{base_edmcgs/jeep_D}{mid_mask_psnr}{17.09}{}{1}
\resultdef{base_edmcgs/jeep_D}{mid_mask_ssim}{0.471}{}{1}
\resultdef{base_edmcgs/jeep_D}{mid_psnr}{22.11}{}{1}
\resultdef{base_edmcgs/jeep_D}{mid_ssim}{0.791}{}{1}
\resultdef{base_edmcgs/jeep_D}{n_dynamic}{5379}{}{1}
\resultdef{base_edmcgs/jeep_D}{n_static}{0}{}{1}
\resultdef{base_edmcgs/jeep_D}{psnr}{23.69}{}{1}
\resultdef{base_edmcgs/jeep_D}{ssim}{0.808}{}{1}
\resultdef{base_edmcgs/jeep_D}{train_minutes}{20}{}{1}
\resultdef{base_edmcgs/jeep_D_allev}{iter_ms_p50}{23}{}{1}
\resultdef{base_edmcgs/jeep_D_allev}{iter_ms_p95}{55}{}{1}
\resultdef{base_edmcgs/jeep_D_allev}{lpips}{0.190}{}{1}
\resultdef{base_edmcgs/jeep_D_allev}{mask_lpips}{0.433}{}{1}
\resultdef{base_edmcgs/jeep_D_allev}{mask_psnr}{18.05}{}{1}
\resultdef{base_edmcgs/jeep_D_allev}{mask_ssim}{0.509}{}{1}
\resultdef{base_edmcgs/jeep_D_allev}{mid_lpips}{0.206}{}{1}
\resultdef{base_edmcgs/jeep_D_allev}{mid_mask_lpips}{0.476}{}{1}
\resultdef{base_edmcgs/jeep_D_allev}{mid_mask_psnr}{16.26}{}{1}
\resultdef{base_edmcgs/jeep_D_allev}{mid_mask_ssim}{0.458}{}{1}
\resultdef{base_edmcgs/jeep_D_allev}{mid_psnr}{21.96}{}{1}
\resultdef{base_edmcgs/jeep_D_allev}{mid_ssim}{0.794}{}{1}
\resultdef{base_edmcgs/jeep_D_allev}{n_dynamic}{6151}{}{1}
\resultdef{base_edmcgs/jeep_D_allev}{n_static}{0}{}{1}
\resultdef{base_edmcgs/jeep_D_allev}{psnr}{23.69}{}{1}
\resultdef{base_edmcgs/jeep_D_allev}{ssim}{0.812}{}{1}
\resultdef{base_edmcgs/jeep_D_allev}{train_minutes}{20}{}{1}
\resultdef{base_edmcgs/sunflower_C}{iter_ms_p50}{27}{8}{2}
\resultdef{base_edmcgs/sunflower_C}{iter_ms_p95}{63}{21}{2}
\resultdef{base_edmcgs/sunflower_C}{lpips}{0.093}{0.013}{2}
\resultdef{base_edmcgs/sunflower_C}{mask_lpips}{0.164}{0.025}{2}
\resultdef{base_edmcgs/sunflower_C}{mask_psnr}{20.05}{0.21}{2}
\resultdef{base_edmcgs/sunflower_C}{mask_ssim}{0.683}{0.000}{2}
\resultdef{base_edmcgs/sunflower_C}{mid_lpips}{0.099}{0.011}{2}
\resultdef{base_edmcgs/sunflower_C}{mid_mask_lpips}{0.179}{0.021}{2}
\resultdef{base_edmcgs/sunflower_C}{mid_mask_psnr}{19.22}{0.04}{2}
\resultdef{base_edmcgs/sunflower_C}{mid_mask_ssim}{0.669}{0.001}{2}
\resultdef{base_edmcgs/sunflower_C}{mid_psnr}{26.83}{0.20}{2}
\resultdef{base_edmcgs/sunflower_C}{mid_ssim}{0.872}{0.003}{2}
\resultdef{base_edmcgs/sunflower_C}{n_dynamic}{9450}{172}{2}
\resultdef{base_edmcgs/sunflower_C}{n_static}{0}{0}{2}
\resultdef{base_edmcgs/sunflower_C}{psnr}{27.47}{0.33}{2}
\resultdef{base_edmcgs/sunflower_C}{ssim}{0.875}{0.003}{2}
\resultdef{base_edmcgs/sunflower_C}{train_minutes}{23}{7}{2}
\resultdef{base_edmcgs/sunflower_C_allev}{iter_ms_p50}{33}{}{1}
\resultdef{base_edmcgs/sunflower_C_allev}{iter_ms_p95}{78}{}{1}
\resultdef{base_edmcgs/sunflower_C_allev}{lpips}{0.103}{}{1}
\resultdef{base_edmcgs/sunflower_C_allev}{mask_lpips}{0.187}{}{1}
\resultdef{base_edmcgs/sunflower_C_allev}{mask_psnr}{20.04}{}{1}
\resultdef{base_edmcgs/sunflower_C_allev}{mask_ssim}{0.693}{}{1}
\resultdef{base_edmcgs/sunflower_C_allev}{mid_lpips}{0.108}{}{1}
\resultdef{base_edmcgs/sunflower_C_allev}{mid_mask_lpips}{0.199}{}{1}
\resultdef{base_edmcgs/sunflower_C_allev}{mid_mask_psnr}{19.25}{}{1}
\resultdef{base_edmcgs/sunflower_C_allev}{mid_mask_ssim}{0.680}{}{1}
\resultdef{base_edmcgs/sunflower_C_allev}{mid_psnr}{26.89}{}{1}
\resultdef{base_edmcgs/sunflower_C_allev}{mid_ssim}{0.873}{}{1}
\resultdef{base_edmcgs/sunflower_C_allev}{n_dynamic}{9089}{}{1}
\resultdef{base_edmcgs/sunflower_C_allev}{n_static}{0}{}{1}
\resultdef{base_edmcgs/sunflower_C_allev}{psnr}{27.49}{}{1}
\resultdef{base_edmcgs/sunflower_C_allev}{ssim}{0.876}{}{1}
\resultdef{base_edmcgs/sunflower_C_allev}{train_minutes}{28}{}{1}
\resultdef{base_edmcgs/sunflower_D}{iter_ms_p50}{31}{}{1}
\resultdef{base_edmcgs/sunflower_D}{iter_ms_p95}{74}{}{1}
\resultdef{base_edmcgs/sunflower_D}{lpips}{0.123}{}{1}
\resultdef{base_edmcgs/sunflower_D}{mask_lpips}{0.210}{}{1}
\resultdef{base_edmcgs/sunflower_D}{mask_psnr}{19.08}{}{1}
\resultdef{base_edmcgs/sunflower_D}{mask_ssim}{0.662}{}{1}
\resultdef{base_edmcgs/sunflower_D}{mid_lpips}{0.135}{}{1}
\resultdef{base_edmcgs/sunflower_D}{mid_mask_lpips}{0.235}{}{1}
\resultdef{base_edmcgs/sunflower_D}{mid_mask_psnr}{17.96}{}{1}
\resultdef{base_edmcgs/sunflower_D}{mid_mask_ssim}{0.640}{}{1}
\resultdef{base_edmcgs/sunflower_D}{mid_psnr}{25.16}{}{1}
\resultdef{base_edmcgs/sunflower_D}{mid_ssim}{0.851}{}{1}
\resultdef{base_edmcgs/sunflower_D}{n_dynamic}{7103}{}{1}
\resultdef{base_edmcgs/sunflower_D}{n_static}{0}{}{1}
\resultdef{base_edmcgs/sunflower_D}{psnr}{26.07}{}{1}
\resultdef{base_edmcgs/sunflower_D}{ssim}{0.857}{}{1}
\resultdef{base_edmcgs/sunflower_D}{train_minutes}{27}{}{1}
\resultdef{base_edmcgs/sunflower_D_allev}{iter_ms_p50}{22}{}{1}
\resultdef{base_edmcgs/sunflower_D_allev}{iter_ms_p95}{51}{}{1}
\resultdef{base_edmcgs/sunflower_D_allev}{lpips}{0.117}{}{1}
\resultdef{base_edmcgs/sunflower_D_allev}{mask_lpips}{0.202}{}{1}
\resultdef{base_edmcgs/sunflower_D_allev}{mask_psnr}{19.22}{}{1}
\resultdef{base_edmcgs/sunflower_D_allev}{mask_ssim}{0.663}{}{1}
\resultdef{base_edmcgs/sunflower_D_allev}{mid_lpips}{0.130}{}{1}
\resultdef{base_edmcgs/sunflower_D_allev}{mid_mask_lpips}{0.230}{}{1}
\resultdef{base_edmcgs/sunflower_D_allev}{mid_mask_psnr}{17.74}{}{1}
\resultdef{base_edmcgs/sunflower_D_allev}{mid_mask_ssim}{0.633}{}{1}
\resultdef{base_edmcgs/sunflower_D_allev}{mid_psnr}{25.12}{}{1}
\resultdef{base_edmcgs/sunflower_D_allev}{mid_ssim}{0.852}{}{1}
\resultdef{base_edmcgs/sunflower_D_allev}{n_dynamic}{6959}{}{1}
\resultdef{base_edmcgs/sunflower_D_allev}{n_static}{0}{}{1}
\resultdef{base_edmcgs/sunflower_D_allev}{psnr}{26.24}{}{1}
\resultdef{base_edmcgs/sunflower_D_allev}{ssim}{0.860}{}{1}
\resultdef{base_edmcgs/sunflower_D_allev}{train_minutes}{19}{}{1}
\resultdef{base_erfgs/rig_r3_C_erfgs_evcorr}{iter_ms_p50}{205}{}{1}
\resultdef{base_erfgs/rig_r3_C_erfgs_evcorr}{iter_ms_p95}{417}{}{1}
\resultdef{base_erfgs/rig_r3_C_erfgs_evcorr}{lpips}{0.116}{}{1}
\resultdef{base_erfgs/rig_r3_C_erfgs_evcorr}{mask_lpips}{0.194}{}{1}
\resultdef{base_erfgs/rig_r3_C_erfgs_evcorr}{mask_psnr}{19.65}{}{1}
\resultdef{base_erfgs/rig_r3_C_erfgs_evcorr}{mask_ssim}{0.691}{}{1}
\resultdef{base_erfgs/rig_r3_C_erfgs_evcorr}{mid_lpips}{0.118}{}{1}
\resultdef{base_erfgs/rig_r3_C_erfgs_evcorr}{mid_mask_lpips}{0.199}{}{1}
\resultdef{base_erfgs/rig_r3_C_erfgs_evcorr}{mid_mask_psnr}{19.39}{}{1}
\resultdef{base_erfgs/rig_r3_C_erfgs_evcorr}{mid_mask_ssim}{0.687}{}{1}
\resultdef{base_erfgs/rig_r3_C_erfgs_evcorr}{mid_psnr}{25.94}{}{1}
\resultdef{base_erfgs/rig_r3_C_erfgs_evcorr}{mid_ssim}{0.906}{}{1}
\resultdef{base_erfgs/rig_r3_C_erfgs_evcorr}{psnr}{26.23}{}{1}
\resultdef{base_erfgs/rig_r3_C_erfgs_evcorr}{ssim}{0.907}{}{1}
\resultdef{base_erfgs/rig_r3_C_erfgs_evcorr}{train_minutes}{69}{}{1}
\resultdef{base_rgbdyn/bird_B_ed3dgs30k-drop10}{iter_ms_p50}{128}{}{1}
\resultdef{base_rgbdyn/bird_B_ed3dgs30k-drop10}{iter_ms_p95}{200}{}{1}
\resultdef{base_rgbdyn/bird_B_ed3dgs30k-drop10}{lpips}{0.071}{}{1}
\resultdef{base_rgbdyn/bird_B_ed3dgs30k-drop10}{mask_lpips}{0.176}{}{1}
\resultdef{base_rgbdyn/bird_B_ed3dgs30k-drop10}{mask_psnr}{26.09}{}{1}
\resultdef{base_rgbdyn/bird_B_ed3dgs30k-drop10}{mask_ssim}{0.768}{}{1}
\resultdef{base_rgbdyn/bird_B_ed3dgs30k-drop10}{mid_lpips}{0.074}{}{1}
\resultdef{base_rgbdyn/bird_B_ed3dgs30k-drop10}{mid_mask_lpips}{0.188}{}{1}
\resultdef{base_rgbdyn/bird_B_ed3dgs30k-drop10}{mid_mask_psnr}{25.48}{}{1}
\resultdef{base_rgbdyn/bird_B_ed3dgs30k-drop10}{mid_mask_ssim}{0.757}{}{1}
\resultdef{base_rgbdyn/bird_B_ed3dgs30k-drop10}{mid_psnr}{32.60}{}{1}
\resultdef{base_rgbdyn/bird_B_ed3dgs30k-drop10}{mid_ssim}{0.902}{}{1}
\resultdef{base_rgbdyn/bird_B_ed3dgs30k-drop10}{n_dynamic}{16015}{}{1}
\resultdef{base_rgbdyn/bird_B_ed3dgs30k-drop10}{n_static}{137919}{}{1}
\resultdef{base_rgbdyn/bird_B_ed3dgs30k-drop10}{psnr}{33.00}{}{1}
\resultdef{base_rgbdyn/bird_B_ed3dgs30k-drop10}{ssim}{0.904}{}{1}
\resultdef{base_rgbdyn/bird_B_ed3dgs30k-drop10}{train_minutes}{60}{}{1}
\resultdef{base_rgbdyn/bird_C_4dgs14k}{lpips}{0.070}{}{1}
\resultdef{base_rgbdyn/bird_C_4dgs14k}{mask_lpips}{0.169}{}{1}
\resultdef{base_rgbdyn/bird_C_4dgs14k}{mask_psnr}{22.33}{}{1}
\resultdef{base_rgbdyn/bird_C_4dgs14k}{mask_ssim}{0.709}{}{1}
\resultdef{base_rgbdyn/bird_C_4dgs14k}{mid_lpips}{0.084}{}{1}
\resultdef{base_rgbdyn/bird_C_4dgs14k}{mid_mask_lpips}{0.214}{}{1}
\resultdef{base_rgbdyn/bird_C_4dgs14k}{mid_mask_psnr}{20.65}{}{1}
\resultdef{base_rgbdyn/bird_C_4dgs14k}{mid_mask_ssim}{0.681}{}{1}
\resultdef{base_rgbdyn/bird_C_4dgs14k}{mid_psnr}{28.75}{}{1}
\resultdef{base_rgbdyn/bird_C_4dgs14k}{mid_ssim}{0.892}{}{1}
\resultdef{base_rgbdyn/bird_C_4dgs14k}{psnr}{30.35}{}{1}
\resultdef{base_rgbdyn/bird_C_4dgs14k}{ssim}{0.897}{}{1}
\resultdef{base_rgbdyn/bird_C_4dgs14k}{train_minutes}{26}{}{1}
\resultdef{base_rgbdyn/bird_C_def3dgs20k}{lpips}{0.097}{}{1}
\resultdef{base_rgbdyn/bird_C_def3dgs20k}{mask_lpips}{0.214}{}{1}
\resultdef{base_rgbdyn/bird_C_def3dgs20k}{mask_psnr}{20.91}{}{1}
\resultdef{base_rgbdyn/bird_C_def3dgs20k}{mask_ssim}{0.669}{}{1}
\resultdef{base_rgbdyn/bird_C_def3dgs20k}{mid_lpips}{0.120}{}{1}
\resultdef{base_rgbdyn/bird_C_def3dgs20k}{mid_mask_lpips}{0.261}{}{1}
\resultdef{base_rgbdyn/bird_C_def3dgs20k}{mid_mask_psnr}{19.47}{}{1}
\resultdef{base_rgbdyn/bird_C_def3dgs20k}{mid_mask_ssim}{0.649}{}{1}
\resultdef{base_rgbdyn/bird_C_def3dgs20k}{mid_psnr}{25.45}{}{1}
\resultdef{base_rgbdyn/bird_C_def3dgs20k}{mid_ssim}{0.869}{}{1}
\resultdef{base_rgbdyn/bird_C_def3dgs20k}{psnr}{27.22}{}{1}
\resultdef{base_rgbdyn/bird_C_def3dgs20k}{ssim}{0.879}{}{1}
\resultdef{base_rgbdyn/bird_C_def3dgs20k}{train_minutes}{11}{}{1}
\resultdef{base_rgbdyn/bird_D_4dgs14k}{lpips}{0.101}{}{1}
\resultdef{base_rgbdyn/bird_D_4dgs14k}{mask_lpips}{0.234}{}{1}
\resultdef{base_rgbdyn/bird_D_4dgs14k}{mask_psnr}{19.68}{}{1}
\resultdef{base_rgbdyn/bird_D_4dgs14k}{mask_ssim}{0.663}{}{1}
\resultdef{base_rgbdyn/bird_D_4dgs14k}{mid_lpips}{0.131}{}{1}
\resultdef{base_rgbdyn/bird_D_4dgs14k}{mid_mask_lpips}{0.303}{}{1}
\resultdef{base_rgbdyn/bird_D_4dgs14k}{mid_mask_psnr}{18.25}{}{1}
\resultdef{base_rgbdyn/bird_D_4dgs14k}{mid_mask_ssim}{0.654}{}{1}
\resultdef{base_rgbdyn/bird_D_4dgs14k}{mid_psnr}{24.87}{}{1}
\resultdef{base_rgbdyn/bird_D_4dgs14k}{mid_ssim}{0.869}{}{1}
\resultdef{base_rgbdyn/bird_D_4dgs14k}{psnr}{26.97}{}{1}
\resultdef{base_rgbdyn/bird_D_4dgs14k}{ssim}{0.880}{}{1}
\resultdef{base_rgbdyn/bird_D_4dgs14k}{train_minutes}{52}{}{1}
\resultdef{base_rgbdyn/bird_D_def3dgs20k}{lpips}{0.174}{}{1}
\resultdef{base_rgbdyn/bird_D_def3dgs20k}{mask_lpips}{0.307}{}{1}
\resultdef{base_rgbdyn/bird_D_def3dgs20k}{mask_psnr}{18.41}{}{1}
\resultdef{base_rgbdyn/bird_D_def3dgs20k}{mask_ssim}{0.606}{}{1}
\resultdef{base_rgbdyn/bird_D_def3dgs20k}{mid_lpips}{0.226}{}{1}
\resultdef{base_rgbdyn/bird_D_def3dgs20k}{mid_mask_lpips}{0.371}{}{1}
\resultdef{base_rgbdyn/bird_D_def3dgs20k}{mid_mask_psnr}{17.29}{}{1}
\resultdef{base_rgbdyn/bird_D_def3dgs20k}{mid_mask_ssim}{0.601}{}{1}
\resultdef{base_rgbdyn/bird_D_def3dgs20k}{mid_psnr}{20.22}{}{1}
\resultdef{base_rgbdyn/bird_D_def3dgs20k}{mid_ssim}{0.804}{}{1}
\resultdef{base_rgbdyn/bird_D_def3dgs20k}{psnr}{22.60}{}{1}
\resultdef{base_rgbdyn/bird_D_def3dgs20k}{ssim}{0.827}{}{1}
\resultdef{base_rgbdyn/bird_D_def3dgs20k}{train_minutes}{23}{}{1}
\resultdef{base_rgbdyn/bird_D_ed3dgs30k}{iter_ms_p50}{121}{}{1}
\resultdef{base_rgbdyn/bird_D_ed3dgs30k}{iter_ms_p95}{202}{}{1}
\resultdef{base_rgbdyn/bird_D_ed3dgs30k}{lpips}{0.091}{}{1}
\resultdef{base_rgbdyn/bird_D_ed3dgs30k}{mask_lpips}{0.207}{}{1}
\resultdef{base_rgbdyn/bird_D_ed3dgs30k}{mask_psnr}{24.37}{}{1}
\resultdef{base_rgbdyn/bird_D_ed3dgs30k}{mask_ssim}{0.713}{}{1}
\resultdef{base_rgbdyn/bird_D_ed3dgs30k}{mid_lpips}{0.102}{}{1}
\resultdef{base_rgbdyn/bird_D_ed3dgs30k}{mid_mask_lpips}{0.226}{}{1}
\resultdef{base_rgbdyn/bird_D_ed3dgs30k}{mid_mask_psnr}{24.94}{}{1}
\resultdef{base_rgbdyn/bird_D_ed3dgs30k}{mid_mask_ssim}{0.728}{}{1}
\resultdef{base_rgbdyn/bird_D_ed3dgs30k}{mid_psnr}{30.31}{}{1}
\resultdef{base_rgbdyn/bird_D_ed3dgs30k}{mid_ssim}{0.875}{}{1}
\resultdef{base_rgbdyn/bird_D_ed3dgs30k}{n_dynamic}{6324}{}{1}
\resultdef{base_rgbdyn/bird_D_ed3dgs30k}{n_static}{200262}{}{1}
\resultdef{base_rgbdyn/bird_D_ed3dgs30k}{psnr}{30.58}{}{1}
\resultdef{base_rgbdyn/bird_D_ed3dgs30k}{ssim}{0.879}{}{1}
\resultdef{base_rgbdyn/bird_D_ed3dgs30k}{train_minutes}{59}{}{1}
\resultdef{base_rgbdyn/bird_D_ed3dgs30k-drop10}{iter_ms_p50}{69}{}{1}
\resultdef{base_rgbdyn/bird_D_ed3dgs30k-drop10}{iter_ms_p95}{125}{}{1}
\resultdef{base_rgbdyn/bird_D_ed3dgs30k-drop10}{lpips}{0.101}{}{1}
\resultdef{base_rgbdyn/bird_D_ed3dgs30k-drop10}{mask_lpips}{0.228}{}{1}
\resultdef{base_rgbdyn/bird_D_ed3dgs30k-drop10}{mask_psnr}{23.03}{}{1}
\resultdef{base_rgbdyn/bird_D_ed3dgs30k-drop10}{mask_ssim}{0.704}{}{1}
\resultdef{base_rgbdyn/bird_D_ed3dgs30k-drop10}{mid_lpips}{0.119}{}{1}
\resultdef{base_rgbdyn/bird_D_ed3dgs30k-drop10}{mid_mask_lpips}{0.258}{}{1}
\resultdef{base_rgbdyn/bird_D_ed3dgs30k-drop10}{mid_mask_psnr}{22.64}{}{1}
\resultdef{base_rgbdyn/bird_D_ed3dgs30k-drop10}{mid_mask_ssim}{0.713}{}{1}
\resultdef{base_rgbdyn/bird_D_ed3dgs30k-drop10}{mid_psnr}{28.44}{}{1}
\resultdef{base_rgbdyn/bird_D_ed3dgs30k-drop10}{mid_ssim}{0.869}{}{1}
\resultdef{base_rgbdyn/bird_D_ed3dgs30k-drop10}{n_dynamic}{10265}{}{1}
\resultdef{base_rgbdyn/bird_D_ed3dgs30k-drop10}{n_static}{186367}{}{1}
\resultdef{base_rgbdyn/bird_D_ed3dgs30k-drop10}{psnr}{29.36}{}{1}
\resultdef{base_rgbdyn/bird_D_ed3dgs30k-drop10}{ssim}{0.875}{}{1}
\resultdef{base_rgbdyn/bird_D_ed3dgs30k-drop10}{train_minutes}{52}{}{1}
\resultdef{base_rgbdyn/excavator_B_ed3dgs30k-drop10}{iter_ms_p50}{138}{}{1}
\resultdef{base_rgbdyn/excavator_B_ed3dgs30k-drop10}{iter_ms_p95}{208}{}{1}
\resultdef{base_rgbdyn/excavator_B_ed3dgs30k-drop10}{lpips}{0.085}{}{1}
\resultdef{base_rgbdyn/excavator_B_ed3dgs30k-drop10}{mask_lpips}{0.129}{}{1}
\resultdef{base_rgbdyn/excavator_B_ed3dgs30k-drop10}{mask_psnr}{27.44}{}{1}
\resultdef{base_rgbdyn/excavator_B_ed3dgs30k-drop10}{mask_ssim}{0.821}{}{1}
\resultdef{base_rgbdyn/excavator_B_ed3dgs30k-drop10}{mid_lpips}{0.087}{}{1}
\resultdef{base_rgbdyn/excavator_B_ed3dgs30k-drop10}{mid_mask_lpips}{0.132}{}{1}
\resultdef{base_rgbdyn/excavator_B_ed3dgs30k-drop10}{mid_mask_psnr}{27.16}{}{1}
\resultdef{base_rgbdyn/excavator_B_ed3dgs30k-drop10}{mid_mask_ssim}{0.815}{}{1}
\resultdef{base_rgbdyn/excavator_B_ed3dgs30k-drop10}{mid_psnr}{32.22}{}{1}
\resultdef{base_rgbdyn/excavator_B_ed3dgs30k-drop10}{mid_ssim}{0.925}{}{1}
\resultdef{base_rgbdyn/excavator_B_ed3dgs30k-drop10}{n_dynamic}{21505}{}{1}
\resultdef{base_rgbdyn/excavator_B_ed3dgs30k-drop10}{n_static}{97505}{}{1}
\resultdef{base_rgbdyn/excavator_B_ed3dgs30k-drop10}{psnr}{32.44}{}{1}
\resultdef{base_rgbdyn/excavator_B_ed3dgs30k-drop10}{ssim}{0.926}{}{1}
\resultdef{base_rgbdyn/excavator_B_ed3dgs30k-drop10}{train_minutes}{64}{}{1}
\resultdef{base_rgbdyn/excavator_C_4dgs14k}{lpips}{0.071}{}{1}
\resultdef{base_rgbdyn/excavator_C_4dgs14k}{mask_lpips}{0.102}{}{1}
\resultdef{base_rgbdyn/excavator_C_4dgs14k}{mask_psnr}{24.12}{}{1}
\resultdef{base_rgbdyn/excavator_C_4dgs14k}{mask_ssim}{0.783}{}{1}
\resultdef{base_rgbdyn/excavator_C_4dgs14k}{mid_lpips}{0.084}{}{1}
\resultdef{base_rgbdyn/excavator_C_4dgs14k}{mid_mask_lpips}{0.127}{}{1}
\resultdef{base_rgbdyn/excavator_C_4dgs14k}{mid_mask_psnr}{22.40}{}{1}
\resultdef{base_rgbdyn/excavator_C_4dgs14k}{mid_mask_ssim}{0.757}{}{1}
\resultdef{base_rgbdyn/excavator_C_4dgs14k}{mid_psnr}{28.22}{}{1}
\resultdef{base_rgbdyn/excavator_C_4dgs14k}{mid_ssim}{0.912}{}{1}
\resultdef{base_rgbdyn/excavator_C_4dgs14k}{psnr}{29.89}{}{1}
\resultdef{base_rgbdyn/excavator_C_4dgs14k}{ssim}{0.920}{}{1}
\resultdef{base_rgbdyn/excavator_C_4dgs14k}{train_minutes}{35}{}{1}
\resultdef{base_rgbdyn/excavator_C_def3dgs20k}{lpips}{0.116}{}{1}
\resultdef{base_rgbdyn/excavator_C_def3dgs20k}{mask_lpips}{0.167}{}{1}
\resultdef{base_rgbdyn/excavator_C_def3dgs20k}{mask_psnr}{19.87}{}{1}
\resultdef{base_rgbdyn/excavator_C_def3dgs20k}{mask_ssim}{0.734}{}{1}
\resultdef{base_rgbdyn/excavator_C_def3dgs20k}{mid_lpips}{0.142}{}{1}
\resultdef{base_rgbdyn/excavator_C_def3dgs20k}{mid_mask_lpips}{0.207}{}{1}
\resultdef{base_rgbdyn/excavator_C_def3dgs20k}{mid_mask_psnr}{18.10}{}{1}
\resultdef{base_rgbdyn/excavator_C_def3dgs20k}{mid_mask_ssim}{0.710}{}{1}
\resultdef{base_rgbdyn/excavator_C_def3dgs20k}{mid_psnr}{22.73}{}{1}
\resultdef{base_rgbdyn/excavator_C_def3dgs20k}{mid_ssim}{0.885}{}{1}
\resultdef{base_rgbdyn/excavator_C_def3dgs20k}{psnr}{25.08}{}{1}
\resultdef{base_rgbdyn/excavator_C_def3dgs20k}{ssim}{0.898}{}{1}
\resultdef{base_rgbdyn/excavator_C_def3dgs20k}{train_minutes}{11}{}{1}
\resultdef{base_rgbdyn/excavator_D_4dgs14k}{lpips}{0.102}{}{1}
\resultdef{base_rgbdyn/excavator_D_4dgs14k}{mask_lpips}{0.154}{}{1}
\resultdef{base_rgbdyn/excavator_D_4dgs14k}{mask_psnr}{20.30}{}{1}
\resultdef{base_rgbdyn/excavator_D_4dgs14k}{mask_ssim}{0.719}{}{1}
\resultdef{base_rgbdyn/excavator_D_4dgs14k}{mid_lpips}{0.138}{}{1}
\resultdef{base_rgbdyn/excavator_D_4dgs14k}{mid_mask_lpips}{0.207}{}{1}
\resultdef{base_rgbdyn/excavator_D_4dgs14k}{mid_mask_psnr}{18.14}{}{1}
\resultdef{base_rgbdyn/excavator_D_4dgs14k}{mid_mask_ssim}{0.687}{}{1}
\resultdef{base_rgbdyn/excavator_D_4dgs14k}{mid_psnr}{23.59}{}{1}
\resultdef{base_rgbdyn/excavator_D_4dgs14k}{mid_ssim}{0.879}{}{1}
\resultdef{base_rgbdyn/excavator_D_4dgs14k}{psnr}{25.87}{}{1}
\resultdef{base_rgbdyn/excavator_D_4dgs14k}{ssim}{0.895}{}{1}
\resultdef{base_rgbdyn/excavator_D_4dgs14k}{train_minutes}{53}{}{1}
\resultdef{base_rgbdyn/excavator_D_def3dgs20k}{lpips}{0.169}{}{1}
\resultdef{base_rgbdyn/excavator_D_def3dgs20k}{mask_lpips}{0.231}{}{1}
\resultdef{base_rgbdyn/excavator_D_def3dgs20k}{mask_psnr}{17.98}{}{1}
\resultdef{base_rgbdyn/excavator_D_def3dgs20k}{mask_ssim}{0.667}{}{1}
\resultdef{base_rgbdyn/excavator_D_def3dgs20k}{mid_lpips}{0.223}{}{1}
\resultdef{base_rgbdyn/excavator_D_def3dgs20k}{mid_mask_lpips}{0.288}{}{1}
\resultdef{base_rgbdyn/excavator_D_def3dgs20k}{mid_mask_psnr}{16.06}{}{1}
\resultdef{base_rgbdyn/excavator_D_def3dgs20k}{mid_mask_ssim}{0.637}{}{1}
\resultdef{base_rgbdyn/excavator_D_def3dgs20k}{mid_psnr}{20.73}{}{1}
\resultdef{base_rgbdyn/excavator_D_def3dgs20k}{mid_ssim}{0.841}{}{1}
\resultdef{base_rgbdyn/excavator_D_def3dgs20k}{psnr}{22.95}{}{1}
\resultdef{base_rgbdyn/excavator_D_def3dgs20k}{ssim}{0.863}{}{1}
\resultdef{base_rgbdyn/excavator_D_def3dgs20k}{train_minutes}{16}{}{1}
\resultdef{base_rgbdyn/excavator_D_ed3dgs30k}{iter_ms_p50}{117}{}{1}
\resultdef{base_rgbdyn/excavator_D_ed3dgs30k}{iter_ms_p95}{201}{}{1}
\resultdef{base_rgbdyn/excavator_D_ed3dgs30k}{lpips}{0.135}{}{1}
\resultdef{base_rgbdyn/excavator_D_ed3dgs30k}{mask_lpips}{0.190}{}{1}
\resultdef{base_rgbdyn/excavator_D_ed3dgs30k}{mask_psnr}{23.53}{}{1}
\resultdef{base_rgbdyn/excavator_D_ed3dgs30k}{mask_ssim}{0.742}{}{1}
\resultdef{base_rgbdyn/excavator_D_ed3dgs30k}{mid_lpips}{0.158}{}{1}
\resultdef{base_rgbdyn/excavator_D_ed3dgs30k}{mid_mask_lpips}{0.213}{}{1}
\resultdef{base_rgbdyn/excavator_D_ed3dgs30k}{mid_mask_psnr}{23.12}{}{1}
\resultdef{base_rgbdyn/excavator_D_ed3dgs30k}{mid_mask_ssim}{0.728}{}{1}
\resultdef{base_rgbdyn/excavator_D_ed3dgs30k}{mid_psnr}{27.80}{}{1}
\resultdef{base_rgbdyn/excavator_D_ed3dgs30k}{mid_ssim}{0.880}{}{1}
\resultdef{base_rgbdyn/excavator_D_ed3dgs30k}{n_dynamic}{1748}{}{1}
\resultdef{base_rgbdyn/excavator_D_ed3dgs30k}{n_static}{144392}{}{1}
\resultdef{base_rgbdyn/excavator_D_ed3dgs30k}{psnr}{28.36}{}{1}
\resultdef{base_rgbdyn/excavator_D_ed3dgs30k}{ssim}{0.889}{}{1}
\resultdef{base_rgbdyn/excavator_D_ed3dgs30k}{train_minutes}{55}{}{1}
\resultdef{base_rgbdyn/excavator_D_ed3dgs30k-drop10}{iter_ms_p50}{55}{}{1}
\resultdef{base_rgbdyn/excavator_D_ed3dgs30k-drop10}{iter_ms_p95}{95}{}{1}
\resultdef{base_rgbdyn/excavator_D_ed3dgs30k-drop10}{lpips}{0.143}{}{1}
\resultdef{base_rgbdyn/excavator_D_ed3dgs30k-drop10}{mask_lpips}{0.202}{}{1}
\resultdef{base_rgbdyn/excavator_D_ed3dgs30k-drop10}{mask_psnr}{22.62}{}{1}
\resultdef{base_rgbdyn/excavator_D_ed3dgs30k-drop10}{mask_ssim}{0.723}{}{1}
\resultdef{base_rgbdyn/excavator_D_ed3dgs30k-drop10}{mid_lpips}{0.170}{}{1}
\resultdef{base_rgbdyn/excavator_D_ed3dgs30k-drop10}{mid_mask_lpips}{0.225}{}{1}
\resultdef{base_rgbdyn/excavator_D_ed3dgs30k-drop10}{mid_mask_psnr}{21.82}{}{1}
\resultdef{base_rgbdyn/excavator_D_ed3dgs30k-drop10}{mid_mask_ssim}{0.705}{}{1}
\resultdef{base_rgbdyn/excavator_D_ed3dgs30k-drop10}{mid_psnr}{26.51}{}{1}
\resultdef{base_rgbdyn/excavator_D_ed3dgs30k-drop10}{mid_ssim}{0.870}{}{1}
\resultdef{base_rgbdyn/excavator_D_ed3dgs30k-drop10}{n_dynamic}{2746}{}{1}
\resultdef{base_rgbdyn/excavator_D_ed3dgs30k-drop10}{n_static}{149674}{}{1}
\resultdef{base_rgbdyn/excavator_D_ed3dgs30k-drop10}{psnr}{27.41}{}{1}
\resultdef{base_rgbdyn/excavator_D_ed3dgs30k-drop10}{ssim}{0.881}{}{1}
\resultdef{base_rgbdyn/excavator_D_ed3dgs30k-drop10}{train_minutes}{39}{}{1}
\resultdef{base_rgbdyn/jeep_B_ed3dgs30k-posefix-drop10}{iter_ms_p50}{147}{}{1}
\resultdef{base_rgbdyn/jeep_B_ed3dgs30k-posefix-drop10}{iter_ms_p95}{205}{}{1}
\resultdef{base_rgbdyn/jeep_B_ed3dgs30k-posefix-drop10}{lpips}{0.055}{}{1}
\resultdef{base_rgbdyn/jeep_B_ed3dgs30k-posefix-drop10}{mask_lpips}{0.135}{}{1}
\resultdef{base_rgbdyn/jeep_B_ed3dgs30k-posefix-drop10}{mask_psnr}{27.02}{}{1}
\resultdef{base_rgbdyn/jeep_B_ed3dgs30k-posefix-drop10}{mask_ssim}{0.781}{}{1}
\resultdef{base_rgbdyn/jeep_B_ed3dgs30k-posefix-drop10}{mid_lpips}{0.056}{}{1}
\resultdef{base_rgbdyn/jeep_B_ed3dgs30k-posefix-drop10}{mid_mask_lpips}{0.138}{}{1}
\resultdef{base_rgbdyn/jeep_B_ed3dgs30k-posefix-drop10}{mid_mask_psnr}{26.76}{}{1}
\resultdef{base_rgbdyn/jeep_B_ed3dgs30k-posefix-drop10}{mid_mask_ssim}{0.774}{}{1}
\resultdef{base_rgbdyn/jeep_B_ed3dgs30k-posefix-drop10}{mid_psnr}{31.90}{}{1}
\resultdef{base_rgbdyn/jeep_B_ed3dgs30k-posefix-drop10}{mid_ssim}{0.893}{}{1}
\resultdef{base_rgbdyn/jeep_B_ed3dgs30k-posefix-drop10}{n_dynamic}{30064}{}{1}
\resultdef{base_rgbdyn/jeep_B_ed3dgs30k-posefix-drop10}{n_static}{87381}{}{1}
\resultdef{base_rgbdyn/jeep_B_ed3dgs30k-posefix-drop10}{psnr}{32.09}{}{1}
\resultdef{base_rgbdyn/jeep_B_ed3dgs30k-posefix-drop10}{ssim}{0.895}{}{1}
\resultdef{base_rgbdyn/jeep_B_ed3dgs30k-posefix-drop10}{train_minutes}{67}{}{1}
\resultdef{base_rgbdyn/jeep_C_4dgs14k-posefix}{lpips}{0.047}{}{1}
\resultdef{base_rgbdyn/jeep_C_4dgs14k-posefix}{mask_lpips}{0.117}{}{1}
\resultdef{base_rgbdyn/jeep_C_4dgs14k-posefix}{mask_psnr}{24.37}{}{1}
\resultdef{base_rgbdyn/jeep_C_4dgs14k-posefix}{mask_ssim}{0.720}{}{1}
\resultdef{base_rgbdyn/jeep_C_4dgs14k-posefix}{mid_lpips}{0.052}{}{1}
\resultdef{base_rgbdyn/jeep_C_4dgs14k-posefix}{mid_mask_lpips}{0.138}{}{1}
\resultdef{base_rgbdyn/jeep_C_4dgs14k-posefix}{mid_mask_psnr}{23.17}{}{1}
\resultdef{base_rgbdyn/jeep_C_4dgs14k-posefix}{mid_mask_ssim}{0.686}{}{1}
\resultdef{base_rgbdyn/jeep_C_4dgs14k-posefix}{mid_psnr}{30.21}{}{1}
\resultdef{base_rgbdyn/jeep_C_4dgs14k-posefix}{mid_ssim}{0.885}{}{1}
\resultdef{base_rgbdyn/jeep_C_4dgs14k-posefix}{psnr}{31.06}{}{1}
\resultdef{base_rgbdyn/jeep_C_4dgs14k-posefix}{ssim}{0.890}{}{1}
\resultdef{base_rgbdyn/jeep_C_4dgs14k-posefix}{train_minutes}{41}{}{1}
\resultdef{base_rgbdyn/jeep_C_def3dgs20k-posefix}{lpips}{0.087}{}{1}
\resultdef{base_rgbdyn/jeep_C_def3dgs20k-posefix}{mask_lpips}{0.182}{}{1}
\resultdef{base_rgbdyn/jeep_C_def3dgs20k-posefix}{mask_psnr}{21.13}{}{1}
\resultdef{base_rgbdyn/jeep_C_def3dgs20k-posefix}{mask_ssim}{0.663}{}{1}
\resultdef{base_rgbdyn/jeep_C_def3dgs20k-posefix}{mid_lpips}{0.099}{}{1}
\resultdef{base_rgbdyn/jeep_C_def3dgs20k-posefix}{mid_mask_lpips}{0.199}{}{1}
\resultdef{base_rgbdyn/jeep_C_def3dgs20k-posefix}{mid_mask_psnr}{20.35}{}{1}
\resultdef{base_rgbdyn/jeep_C_def3dgs20k-posefix}{mid_mask_ssim}{0.646}{}{1}
\resultdef{base_rgbdyn/jeep_C_def3dgs20k-posefix}{mid_psnr}{25.84}{}{1}
\resultdef{base_rgbdyn/jeep_C_def3dgs20k-posefix}{mid_ssim}{0.857}{}{1}
\resultdef{base_rgbdyn/jeep_C_def3dgs20k-posefix}{psnr}{26.76}{}{1}
\resultdef{base_rgbdyn/jeep_C_def3dgs20k-posefix}{ssim}{0.865}{}{1}
\resultdef{base_rgbdyn/jeep_C_def3dgs20k-posefix}{train_minutes}{22}{}{1}
\resultdef{base_rgbdyn/jeep_D_4dgs14k-posefix}{lpips}{0.068}{}{1}
\resultdef{base_rgbdyn/jeep_D_4dgs14k-posefix}{mask_lpips}{0.177}{}{1}
\resultdef{base_rgbdyn/jeep_D_4dgs14k-posefix}{mask_psnr}{20.71}{}{1}
\resultdef{base_rgbdyn/jeep_D_4dgs14k-posefix}{mask_ssim}{0.611}{}{1}
\resultdef{base_rgbdyn/jeep_D_4dgs14k-posefix}{mid_lpips}{0.082}{}{1}
\resultdef{base_rgbdyn/jeep_D_4dgs14k-posefix}{mid_mask_lpips}{0.228}{}{1}
\resultdef{base_rgbdyn/jeep_D_4dgs14k-posefix}{mid_mask_psnr}{18.73}{}{1}
\resultdef{base_rgbdyn/jeep_D_4dgs14k-posefix}{mid_mask_ssim}{0.545}{}{1}
\resultdef{base_rgbdyn/jeep_D_4dgs14k-posefix}{mid_psnr}{25.74}{}{1}
\resultdef{base_rgbdyn/jeep_D_4dgs14k-posefix}{mid_ssim}{0.848}{}{1}
\resultdef{base_rgbdyn/jeep_D_4dgs14k-posefix}{psnr}{27.57}{}{1}
\resultdef{base_rgbdyn/jeep_D_4dgs14k-posefix}{ssim}{0.863}{}{1}
\resultdef{base_rgbdyn/jeep_D_4dgs14k-posefix}{train_minutes}{43}{}{1}
\resultdef{base_rgbdyn/jeep_D_def3dgs20k-posefix}{lpips}{0.238}{}{1}
\resultdef{base_rgbdyn/jeep_D_def3dgs20k-posefix}{mask_lpips}{0.411}{}{1}
\resultdef{base_rgbdyn/jeep_D_def3dgs20k-posefix}{mask_psnr}{13.44}{}{1}
\resultdef{base_rgbdyn/jeep_D_def3dgs20k-posefix}{mask_ssim}{0.332}{}{1}
\resultdef{base_rgbdyn/jeep_D_def3dgs20k-posefix}{mid_lpips}{0.264}{}{1}
\resultdef{base_rgbdyn/jeep_D_def3dgs20k-posefix}{mid_mask_lpips}{0.435}{}{1}
\resultdef{base_rgbdyn/jeep_D_def3dgs20k-posefix}{mid_mask_psnr}{12.97}{}{1}
\resultdef{base_rgbdyn/jeep_D_def3dgs20k-posefix}{mid_mask_ssim}{0.296}{}{1}
\resultdef{base_rgbdyn/jeep_D_def3dgs20k-posefix}{mid_psnr}{17.44}{}{1}
\resultdef{base_rgbdyn/jeep_D_def3dgs20k-posefix}{mid_ssim}{0.695}{}{1}
\resultdef{base_rgbdyn/jeep_D_def3dgs20k-posefix}{psnr}{18.19}{}{1}
\resultdef{base_rgbdyn/jeep_D_def3dgs20k-posefix}{ssim}{0.714}{}{1}
\resultdef{base_rgbdyn/jeep_D_def3dgs20k-posefix}{train_minutes}{27}{}{1}
\resultdef{base_rgbdyn/jeep_D_ed3dgs30k-posefix}{iter_ms_p50}{117}{}{1}
\resultdef{base_rgbdyn/jeep_D_ed3dgs30k-posefix}{iter_ms_p95}{162}{}{1}
\resultdef{base_rgbdyn/jeep_D_ed3dgs30k-posefix}{lpips}{0.090}{}{1}
\resultdef{base_rgbdyn/jeep_D_ed3dgs30k-posefix}{mask_lpips}{0.194}{}{1}
\resultdef{base_rgbdyn/jeep_D_ed3dgs30k-posefix}{mask_psnr}{23.33}{}{1}
\resultdef{base_rgbdyn/jeep_D_ed3dgs30k-posefix}{mask_ssim}{0.653}{}{1}
\resultdef{base_rgbdyn/jeep_D_ed3dgs30k-posefix}{mid_lpips}{0.098}{}{1}
\resultdef{base_rgbdyn/jeep_D_ed3dgs30k-posefix}{mid_mask_lpips}{0.219}{}{1}
\resultdef{base_rgbdyn/jeep_D_ed3dgs30k-posefix}{mid_mask_psnr}{22.32}{}{1}
\resultdef{base_rgbdyn/jeep_D_ed3dgs30k-posefix}{mid_mask_ssim}{0.616}{}{1}
\resultdef{base_rgbdyn/jeep_D_ed3dgs30k-posefix}{mid_psnr}{27.16}{}{1}
\resultdef{base_rgbdyn/jeep_D_ed3dgs30k-posefix}{mid_ssim}{0.834}{}{1}
\resultdef{base_rgbdyn/jeep_D_ed3dgs30k-posefix}{n_dynamic}{930}{}{1}
\resultdef{base_rgbdyn/jeep_D_ed3dgs30k-posefix}{n_static}{161183}{}{1}
\resultdef{base_rgbdyn/jeep_D_ed3dgs30k-posefix}{psnr}{28.13}{}{1}
\resultdef{base_rgbdyn/jeep_D_ed3dgs30k-posefix}{ssim}{0.847}{}{1}
\resultdef{base_rgbdyn/jeep_D_ed3dgs30k-posefix}{train_minutes}{53}{}{1}
\resultdef{base_rgbdyn/jeep_D_ed3dgs30k-posefix-drop10}{iter_ms_p50}{84}{}{1}
\resultdef{base_rgbdyn/jeep_D_ed3dgs30k-posefix-drop10}{iter_ms_p95}{141}{}{1}
\resultdef{base_rgbdyn/jeep_D_ed3dgs30k-posefix-drop10}{lpips}{0.099}{}{1}
\resultdef{base_rgbdyn/jeep_D_ed3dgs30k-posefix-drop10}{mask_lpips}{0.227}{}{1}
\resultdef{base_rgbdyn/jeep_D_ed3dgs30k-posefix-drop10}{mask_psnr}{22.71}{}{1}
\resultdef{base_rgbdyn/jeep_D_ed3dgs30k-posefix-drop10}{mask_ssim}{0.635}{}{1}
\resultdef{base_rgbdyn/jeep_D_ed3dgs30k-posefix-drop10}{mid_lpips}{0.111}{}{1}
\resultdef{base_rgbdyn/jeep_D_ed3dgs30k-posefix-drop10}{mid_mask_lpips}{0.253}{}{1}
\resultdef{base_rgbdyn/jeep_D_ed3dgs30k-posefix-drop10}{mid_mask_psnr}{21.70}{}{1}
\resultdef{base_rgbdyn/jeep_D_ed3dgs30k-posefix-drop10}{mid_mask_ssim}{0.603}{}{1}
\resultdef{base_rgbdyn/jeep_D_ed3dgs30k-posefix-drop10}{mid_psnr}{26.33}{}{1}
\resultdef{base_rgbdyn/jeep_D_ed3dgs30k-posefix-drop10}{mid_ssim}{0.830}{}{1}
\resultdef{base_rgbdyn/jeep_D_ed3dgs30k-posefix-drop10}{n_dynamic}{1453}{}{1}
\resultdef{base_rgbdyn/jeep_D_ed3dgs30k-posefix-drop10}{n_static}{173229}{}{1}
\resultdef{base_rgbdyn/jeep_D_ed3dgs30k-posefix-drop10}{psnr}{27.42}{}{1}
\resultdef{base_rgbdyn/jeep_D_ed3dgs30k-posefix-drop10}{ssim}{0.843}{}{1}
\resultdef{base_rgbdyn/jeep_D_ed3dgs30k-posefix-drop10}{train_minutes}{62}{}{1}
\resultdef{base_rgbdyn/sunflower_B_ed3dgs30k-drop10}{iter_ms_p50}{112}{}{1}
\resultdef{base_rgbdyn/sunflower_B_ed3dgs30k-drop10}{iter_ms_p95}{168}{}{1}
\resultdef{base_rgbdyn/sunflower_B_ed3dgs30k-drop10}{lpips}{0.097}{}{1}
\resultdef{base_rgbdyn/sunflower_B_ed3dgs30k-drop10}{mask_lpips}{0.180}{}{1}
\resultdef{base_rgbdyn/sunflower_B_ed3dgs30k-drop10}{mask_psnr}{20.32}{}{1}
\resultdef{base_rgbdyn/sunflower_B_ed3dgs30k-drop10}{mask_ssim}{0.699}{}{1}
\resultdef{base_rgbdyn/sunflower_B_ed3dgs30k-drop10}{mid_lpips}{0.102}{}{1}
\resultdef{base_rgbdyn/sunflower_B_ed3dgs30k-drop10}{mid_mask_lpips}{0.183}{}{1}
\resultdef{base_rgbdyn/sunflower_B_ed3dgs30k-drop10}{mid_mask_psnr}{20.15}{}{1}
\resultdef{base_rgbdyn/sunflower_B_ed3dgs30k-drop10}{mid_mask_ssim}{0.693}{}{1}
\resultdef{base_rgbdyn/sunflower_B_ed3dgs30k-drop10}{mid_psnr}{27.60}{}{1}
\resultdef{base_rgbdyn/sunflower_B_ed3dgs30k-drop10}{mid_ssim}{0.884}{}{1}
\resultdef{base_rgbdyn/sunflower_B_ed3dgs30k-drop10}{n_dynamic}{3}{}{1}
\resultdef{base_rgbdyn/sunflower_B_ed3dgs30k-drop10}{n_static}{227644}{}{1}
\resultdef{base_rgbdyn/sunflower_B_ed3dgs30k-drop10}{psnr}{27.80}{}{1}
\resultdef{base_rgbdyn/sunflower_B_ed3dgs30k-drop10}{ssim}{0.885}{}{1}
\resultdef{base_rgbdyn/sunflower_B_ed3dgs30k-drop10}{train_minutes}{53}{}{1}
\resultdef{base_rgbdyn/sunflower_C_4dgs14k}{lpips}{0.061}{}{1}
\resultdef{base_rgbdyn/sunflower_C_4dgs14k}{mask_lpips}{0.116}{}{1}
\resultdef{base_rgbdyn/sunflower_C_4dgs14k}{mask_psnr}{19.46}{}{1}
\resultdef{base_rgbdyn/sunflower_C_4dgs14k}{mask_ssim}{0.665}{}{1}
\resultdef{base_rgbdyn/sunflower_C_4dgs14k}{mid_lpips}{0.075}{}{1}
\resultdef{base_rgbdyn/sunflower_C_4dgs14k}{mid_mask_lpips}{0.154}{}{1}
\resultdef{base_rgbdyn/sunflower_C_4dgs14k}{mid_mask_psnr}{17.87}{}{1}
\resultdef{base_rgbdyn/sunflower_C_4dgs14k}{mid_mask_ssim}{0.635}{}{1}
\resultdef{base_rgbdyn/sunflower_C_4dgs14k}{mid_psnr}{26.13}{}{1}
\resultdef{base_rgbdyn/sunflower_C_4dgs14k}{mid_ssim}{0.878}{}{1}
\resultdef{base_rgbdyn/sunflower_C_4dgs14k}{psnr}{27.42}{}{1}
\resultdef{base_rgbdyn/sunflower_C_4dgs14k}{ssim}{0.883}{}{1}
\resultdef{base_rgbdyn/sunflower_C_4dgs14k}{train_minutes}{58}{}{1}
\resultdef{base_rgbdyn/sunflower_C_def3dgs20k}{lpips}{0.088}{}{1}
\resultdef{base_rgbdyn/sunflower_C_def3dgs20k}{mask_lpips}{0.181}{}{1}
\resultdef{base_rgbdyn/sunflower_C_def3dgs20k}{mask_psnr}{18.62}{}{1}
\resultdef{base_rgbdyn/sunflower_C_def3dgs20k}{mask_ssim}{0.655}{}{1}
\resultdef{base_rgbdyn/sunflower_C_def3dgs20k}{mid_lpips}{0.098}{}{1}
\resultdef{base_rgbdyn/sunflower_C_def3dgs20k}{mid_mask_lpips}{0.206}{}{1}
\resultdef{base_rgbdyn/sunflower_C_def3dgs20k}{mid_mask_psnr}{18.05}{}{1}
\resultdef{base_rgbdyn/sunflower_C_def3dgs20k}{mid_mask_ssim}{0.641}{}{1}
\resultdef{base_rgbdyn/sunflower_C_def3dgs20k}{mid_psnr}{25.83}{}{1}
\resultdef{base_rgbdyn/sunflower_C_def3dgs20k}{mid_ssim}{0.874}{}{1}
\resultdef{base_rgbdyn/sunflower_C_def3dgs20k}{psnr}{26.45}{}{1}
\resultdef{base_rgbdyn/sunflower_C_def3dgs20k}{ssim}{0.878}{}{1}
\resultdef{base_rgbdyn/sunflower_C_def3dgs20k}{train_minutes}{19}{}{1}
\resultdef{base_rgbdyn/sunflower_D_4dgs14k}{lpips}{0.073}{}{1}
\resultdef{base_rgbdyn/sunflower_D_4dgs14k}{mask_lpips}{0.145}{}{1}
\resultdef{base_rgbdyn/sunflower_D_4dgs14k}{mask_psnr}{18.86}{}{1}
\resultdef{base_rgbdyn/sunflower_D_4dgs14k}{mask_ssim}{0.652}{}{1}
\resultdef{base_rgbdyn/sunflower_D_4dgs14k}{mid_lpips}{0.087}{}{1}
\resultdef{base_rgbdyn/sunflower_D_4dgs14k}{mid_mask_lpips}{0.177}{}{1}
\resultdef{base_rgbdyn/sunflower_D_4dgs14k}{mid_mask_psnr}{17.72}{}{1}
\resultdef{base_rgbdyn/sunflower_D_4dgs14k}{mid_mask_ssim}{0.628}{}{1}
\resultdef{base_rgbdyn/sunflower_D_4dgs14k}{mid_psnr}{25.31}{}{1}
\resultdef{base_rgbdyn/sunflower_D_4dgs14k}{mid_ssim}{0.867}{}{1}
\resultdef{base_rgbdyn/sunflower_D_4dgs14k}{psnr}{26.52}{}{1}
\resultdef{base_rgbdyn/sunflower_D_4dgs14k}{ssim}{0.874}{}{1}
\resultdef{base_rgbdyn/sunflower_D_4dgs14k}{train_minutes}{40}{}{1}
\resultdef{base_rgbdyn/sunflower_D_def3dgs20k}{lpips}{0.121}{}{1}
\resultdef{base_rgbdyn/sunflower_D_def3dgs20k}{mask_lpips}{0.245}{}{1}
\resultdef{base_rgbdyn/sunflower_D_def3dgs20k}{mask_psnr}{17.37}{}{1}
\resultdef{base_rgbdyn/sunflower_D_def3dgs20k}{mask_ssim}{0.623}{}{1}
\resultdef{base_rgbdyn/sunflower_D_def3dgs20k}{mid_lpips}{0.145}{}{1}
\resultdef{base_rgbdyn/sunflower_D_def3dgs20k}{mid_mask_lpips}{0.296}{}{1}
\resultdef{base_rgbdyn/sunflower_D_def3dgs20k}{mid_mask_psnr}{16.60}{}{1}
\resultdef{base_rgbdyn/sunflower_D_def3dgs20k}{mid_mask_ssim}{0.618}{}{1}
\resultdef{base_rgbdyn/sunflower_D_def3dgs20k}{mid_psnr}{23.80}{}{1}
\resultdef{base_rgbdyn/sunflower_D_def3dgs20k}{mid_ssim}{0.850}{}{1}
\resultdef{base_rgbdyn/sunflower_D_def3dgs20k}{psnr}{24.66}{}{1}
\resultdef{base_rgbdyn/sunflower_D_def3dgs20k}{ssim}{0.857}{}{1}
\resultdef{base_rgbdyn/sunflower_D_def3dgs20k}{train_minutes}{19}{}{1}
\resultdef{base_rgbdyn/sunflower_D_ed3dgs30k}{iter_ms_p50}{87}{}{1}
\resultdef{base_rgbdyn/sunflower_D_ed3dgs30k}{iter_ms_p95}{111}{}{1}
\resultdef{base_rgbdyn/sunflower_D_ed3dgs30k}{lpips}{0.115}{}{1}
\resultdef{base_rgbdyn/sunflower_D_ed3dgs30k}{mask_lpips}{0.214}{}{1}
\resultdef{base_rgbdyn/sunflower_D_ed3dgs30k}{mask_psnr}{19.36}{}{1}
\resultdef{base_rgbdyn/sunflower_D_ed3dgs30k}{mask_ssim}{0.653}{}{1}
\resultdef{base_rgbdyn/sunflower_D_ed3dgs30k}{mid_lpips}{0.132}{}{1}
\resultdef{base_rgbdyn/sunflower_D_ed3dgs30k}{mid_mask_lpips}{0.235}{}{1}
\resultdef{base_rgbdyn/sunflower_D_ed3dgs30k}{mid_mask_psnr}{19.28}{}{1}
\resultdef{base_rgbdyn/sunflower_D_ed3dgs30k}{mid_mask_ssim}{0.654}{}{1}
\resultdef{base_rgbdyn/sunflower_D_ed3dgs30k}{mid_psnr}{26.06}{}{1}
\resultdef{base_rgbdyn/sunflower_D_ed3dgs30k}{mid_ssim}{0.854}{}{1}
\resultdef{base_rgbdyn/sunflower_D_ed3dgs30k}{n_dynamic}{239}{}{1}
\resultdef{base_rgbdyn/sunflower_D_ed3dgs30k}{n_static}{212355}{}{1}
\resultdef{base_rgbdyn/sunflower_D_ed3dgs30k}{psnr}{26.38}{}{1}
\resultdef{base_rgbdyn/sunflower_D_ed3dgs30k}{ssim}{0.860}{}{1}
\resultdef{base_rgbdyn/sunflower_D_ed3dgs30k}{train_minutes}{38}{}{1}
\resultdef{base_rgbdyn/sunflower_D_ed3dgs30k-drop10}{iter_ms_p50}{74}{}{1}
\resultdef{base_rgbdyn/sunflower_D_ed3dgs30k-drop10}{iter_ms_p95}{129}{}{1}
\resultdef{base_rgbdyn/sunflower_D_ed3dgs30k-drop10}{lpips}{0.126}{}{1}
\resultdef{base_rgbdyn/sunflower_D_ed3dgs30k-drop10}{mask_lpips}{0.223}{}{1}
\resultdef{base_rgbdyn/sunflower_D_ed3dgs30k-drop10}{mask_psnr}{19.24}{}{1}
\resultdef{base_rgbdyn/sunflower_D_ed3dgs30k-drop10}{mask_ssim}{0.653}{}{1}
\resultdef{base_rgbdyn/sunflower_D_ed3dgs30k-drop10}{mid_lpips}{0.139}{}{1}
\resultdef{base_rgbdyn/sunflower_D_ed3dgs30k-drop10}{mid_mask_lpips}{0.241}{}{1}
\resultdef{base_rgbdyn/sunflower_D_ed3dgs30k-drop10}{mid_mask_psnr}{19.08}{}{1}
\resultdef{base_rgbdyn/sunflower_D_ed3dgs30k-drop10}{mid_mask_ssim}{0.654}{}{1}
\resultdef{base_rgbdyn/sunflower_D_ed3dgs30k-drop10}{mid_psnr}{25.18}{}{1}
\resultdef{base_rgbdyn/sunflower_D_ed3dgs30k-drop10}{mid_ssim}{0.845}{}{1}
\resultdef{base_rgbdyn/sunflower_D_ed3dgs30k-drop10}{n_dynamic}{2}{}{1}
\resultdef{base_rgbdyn/sunflower_D_ed3dgs30k-drop10}{n_static}{219843}{}{1}
\resultdef{base_rgbdyn/sunflower_D_ed3dgs30k-drop10}{psnr}{25.72}{}{1}
\resultdef{base_rgbdyn/sunflower_D_ed3dgs30k-drop10}{ssim}{0.852}{}{1}
\resultdef{base_rgbdyn/sunflower_D_ed3dgs30k-drop10}{train_minutes}{54}{}{1}
\resultdef{base_rig/rig_b26_C_ed3dgs30k_evcorr}{iter_ms_p50}{61}{}{1}
\resultdef{base_rig/rig_b26_C_ed3dgs30k_evcorr}{iter_ms_p95}{111}{}{1}
\resultdef{base_rig/rig_b26_C_ed3dgs30k_evcorr}{lpips}{0.089}{}{1}
\resultdef{base_rig/rig_b26_C_ed3dgs30k_evcorr}{mask_lpips}{0.201}{}{1}
\resultdef{base_rig/rig_b26_C_ed3dgs30k_evcorr}{mask_psnr}{20.05}{}{1}
\resultdef{base_rig/rig_b26_C_ed3dgs30k_evcorr}{mask_ssim}{0.685}{}{1}
\resultdef{base_rig/rig_b26_C_ed3dgs30k_evcorr}{mid_lpips}{0.090}{}{1}
\resultdef{base_rig/rig_b26_C_ed3dgs30k_evcorr}{mid_mask_lpips}{0.202}{}{1}
\resultdef{base_rig/rig_b26_C_ed3dgs30k_evcorr}{mid_mask_psnr}{20.05}{}{1}
\resultdef{base_rig/rig_b26_C_ed3dgs30k_evcorr}{mid_mask_ssim}{0.688}{}{1}
\resultdef{base_rig/rig_b26_C_ed3dgs30k_evcorr}{mid_psnr}{26.95}{}{1}
\resultdef{base_rig/rig_b26_C_ed3dgs30k_evcorr}{mid_ssim}{0.915}{}{1}
\resultdef{base_rig/rig_b26_C_ed3dgs30k_evcorr}{n_dynamic}{72622}{}{1}
\resultdef{base_rig/rig_b26_C_ed3dgs30k_evcorr}{n_static}{261529}{}{1}
\resultdef{base_rig/rig_b26_C_ed3dgs30k_evcorr}{psnr}{26.96}{}{1}
\resultdef{base_rig/rig_b26_C_ed3dgs30k_evcorr}{ssim}{0.914}{}{1}
\resultdef{base_rig/rig_b26_C_ed3dgs30k_evcorr}{train_minutes}{45}{}{1}
\resultdef{base_rig/rig_bb21_C_4dgs14k}{lpips}{0.173}{}{1}
\resultdef{base_rig/rig_bb21_C_4dgs14k}{mask_lpips}{0.294}{}{1}
\resultdef{base_rig/rig_bb21_C_4dgs14k}{mask_psnr}{16.05}{}{1}
\resultdef{base_rig/rig_bb21_C_4dgs14k}{mask_ssim}{0.590}{}{1}
\resultdef{base_rig/rig_bb21_C_4dgs14k}{mid_lpips}{0.180}{}{1}
\resultdef{base_rig/rig_bb21_C_4dgs14k}{mid_mask_lpips}{0.308}{}{1}
\resultdef{base_rig/rig_bb21_C_4dgs14k}{mid_mask_psnr}{15.62}{}{1}
\resultdef{base_rig/rig_bb21_C_4dgs14k}{mid_mask_ssim}{0.575}{}{1}
\resultdef{base_rig/rig_bb21_C_4dgs14k}{mid_psnr}{22.08}{}{1}
\resultdef{base_rig/rig_bb21_C_4dgs14k}{mid_ssim}{0.856}{}{1}
\resultdef{base_rig/rig_bb21_C_4dgs14k}{psnr}{22.54}{}{1}
\resultdef{base_rig/rig_bb21_C_4dgs14k}{ssim}{0.862}{}{1}
\resultdef{base_rig/rig_bb21_C_4dgs14k}{train_minutes}{39}{}{1}
\resultdef{base_rig/rig_bb21_C_def3dgs20k}{lpips}{0.093}{}{1}
\resultdef{base_rig/rig_bb21_C_def3dgs20k}{mask_lpips}{0.199}{}{1}
\resultdef{base_rig/rig_bb21_C_def3dgs20k}{mask_psnr}{18.39}{}{1}
\resultdef{base_rig/rig_bb21_C_def3dgs20k}{mask_ssim}{0.684}{}{1}
\resultdef{base_rig/rig_bb21_C_def3dgs20k}{mid_lpips}{0.099}{}{1}
\resultdef{base_rig/rig_bb21_C_def3dgs20k}{mid_mask_lpips}{0.216}{}{1}
\resultdef{base_rig/rig_bb21_C_def3dgs20k}{mid_mask_psnr}{17.47}{}{1}
\resultdef{base_rig/rig_bb21_C_def3dgs20k}{mid_mask_ssim}{0.659}{}{1}
\resultdef{base_rig/rig_bb21_C_def3dgs20k}{mid_psnr}{24.89}{}{1}
\resultdef{base_rig/rig_bb21_C_def3dgs20k}{mid_ssim}{0.914}{}{1}
\resultdef{base_rig/rig_bb21_C_def3dgs20k}{psnr}{25.83}{}{1}
\resultdef{base_rig/rig_bb21_C_def3dgs20k}{ssim}{0.919}{}{1}
\resultdef{base_rig/rig_bb21_C_def3dgs20k}{train_minutes}{18}{}{1}
\resultdef{base_rig/rig_bb21_C_edmcgs40k_evcorr}{iter_ms_p50}{33}{}{1}
\resultdef{base_rig/rig_bb21_C_edmcgs40k_evcorr}{iter_ms_p95}{121}{}{1}
\resultdef{base_rig/rig_bb21_C_edmcgs40k_evcorr}{lpips}{0.146}{}{1}
\resultdef{base_rig/rig_bb21_C_edmcgs40k_evcorr}{mask_lpips}{0.271}{}{1}
\resultdef{base_rig/rig_bb21_C_edmcgs40k_evcorr}{mask_psnr}{18.29}{}{1}
\resultdef{base_rig/rig_bb21_C_edmcgs40k_evcorr}{mask_ssim}{0.682}{}{1}
\resultdef{base_rig/rig_bb21_C_edmcgs40k_evcorr}{mid_lpips}{0.148}{}{1}
\resultdef{base_rig/rig_bb21_C_edmcgs40k_evcorr}{mid_mask_lpips}{0.279}{}{1}
\resultdef{base_rig/rig_bb21_C_edmcgs40k_evcorr}{mid_mask_psnr}{17.82}{}{1}
\resultdef{base_rig/rig_bb21_C_edmcgs40k_evcorr}{mid_mask_ssim}{0.670}{}{1}
\resultdef{base_rig/rig_bb21_C_edmcgs40k_evcorr}{mid_psnr}{25.19}{}{1}
\resultdef{base_rig/rig_bb21_C_edmcgs40k_evcorr}{mid_ssim}{0.903}{}{1}
\resultdef{base_rig/rig_bb21_C_edmcgs40k_evcorr}{n_dynamic}{27900}{}{1}
\resultdef{base_rig/rig_bb21_C_edmcgs40k_evcorr}{n_static}{0}{}{1}
\resultdef{base_rig/rig_bb21_C_edmcgs40k_evcorr}{psnr}{25.65}{}{1}
\resultdef{base_rig/rig_bb21_C_edmcgs40k_evcorr}{ssim}{0.906}{}{1}
\resultdef{base_rig/rig_bb21_C_edmcgs40k_evcorr}{train_minutes}{38}{}{1}
\resultdef{base_rig/rig_bb21_P5_4dgs14k}{lpips}{0.131}{}{1}
\resultdef{base_rig/rig_bb21_P5_4dgs14k}{mask_lpips}{0.239}{}{1}
\resultdef{base_rig/rig_bb21_P5_4dgs14k}{mask_psnr}{17.88}{}{1}
\resultdef{base_rig/rig_bb21_P5_4dgs14k}{mask_ssim}{0.651}{}{1}
\resultdef{base_rig/rig_bb21_P5_4dgs14k}{mid_lpips}{0.131}{}{1}
\resultdef{base_rig/rig_bb21_P5_4dgs14k}{mid_mask_lpips}{0.239}{}{1}
\resultdef{base_rig/rig_bb21_P5_4dgs14k}{mid_mask_psnr}{17.88}{}{1}
\resultdef{base_rig/rig_bb21_P5_4dgs14k}{mid_mask_ssim}{0.651}{}{1}
\resultdef{base_rig/rig_bb21_P5_4dgs14k}{mid_psnr}{25.21}{}{1}
\resultdef{base_rig/rig_bb21_P5_4dgs14k}{mid_ssim}{0.900}{}{1}
\resultdef{base_rig/rig_bb21_P5_4dgs14k}{psnr}{25.21}{}{1}
\resultdef{base_rig/rig_bb21_P5_4dgs14k}{ssim}{0.900}{}{1}
\resultdef{base_rig/rig_bb21_P5_4dgs14k}{train_minutes}{29}{}{1}
\resultdef{base_rig/rig_bb21_P5_def3dgs20k}{lpips}{0.090}{}{1}
\resultdef{base_rig/rig_bb21_P5_def3dgs20k}{mask_lpips}{0.188}{}{1}
\resultdef{base_rig/rig_bb21_P5_def3dgs20k}{mask_psnr}{19.82}{}{1}
\resultdef{base_rig/rig_bb21_P5_def3dgs20k}{mask_ssim}{0.724}{}{1}
\resultdef{base_rig/rig_bb21_P5_def3dgs20k}{mid_lpips}{0.090}{}{1}
\resultdef{base_rig/rig_bb21_P5_def3dgs20k}{mid_mask_lpips}{0.188}{}{1}
\resultdef{base_rig/rig_bb21_P5_def3dgs20k}{mid_mask_psnr}{19.82}{}{1}
\resultdef{base_rig/rig_bb21_P5_def3dgs20k}{mid_mask_ssim}{0.724}{}{1}
\resultdef{base_rig/rig_bb21_P5_def3dgs20k}{mid_psnr}{27.26}{}{1}
\resultdef{base_rig/rig_bb21_P5_def3dgs20k}{mid_ssim}{0.927}{}{1}
\resultdef{base_rig/rig_bb21_P5_def3dgs20k}{psnr}{27.26}{}{1}
\resultdef{base_rig/rig_bb21_P5_def3dgs20k}{ssim}{0.927}{}{1}
\resultdef{base_rig/rig_bb21_P5_def3dgs20k}{train_minutes}{14}{}{1}
\resultdef{base_rig/rig_bb21_P5_edmcgs40k_evcorr}{iter_ms_p50}{31}{}{1}
\resultdef{base_rig/rig_bb21_P5_edmcgs40k_evcorr}{iter_ms_p95}{93}{}{1}
\resultdef{base_rig/rig_bb21_P5_edmcgs40k_evcorr}{lpips}{0.143}{}{1}
\resultdef{base_rig/rig_bb21_P5_edmcgs40k_evcorr}{mask_lpips}{0.265}{}{1}
\resultdef{base_rig/rig_bb21_P5_edmcgs40k_evcorr}{mask_psnr}{19.22}{}{1}
\resultdef{base_rig/rig_bb21_P5_edmcgs40k_evcorr}{mask_ssim}{0.705}{}{1}
\resultdef{base_rig/rig_bb21_P5_edmcgs40k_evcorr}{mid_lpips}{0.143}{}{1}
\resultdef{base_rig/rig_bb21_P5_edmcgs40k_evcorr}{mid_mask_lpips}{0.265}{}{1}
\resultdef{base_rig/rig_bb21_P5_edmcgs40k_evcorr}{mid_mask_psnr}{19.22}{}{1}
\resultdef{base_rig/rig_bb21_P5_edmcgs40k_evcorr}{mid_mask_ssim}{0.705}{}{1}
\resultdef{base_rig/rig_bb21_P5_edmcgs40k_evcorr}{mid_psnr}{26.56}{}{1}
\resultdef{base_rig/rig_bb21_P5_edmcgs40k_evcorr}{mid_ssim}{0.911}{}{1}
\resultdef{base_rig/rig_bb21_P5_edmcgs40k_evcorr}{n_dynamic}{29032}{}{1}
\resultdef{base_rig/rig_bb21_P5_edmcgs40k_evcorr}{n_static}{0}{}{1}
\resultdef{base_rig/rig_bb21_P5_edmcgs40k_evcorr}{psnr}{26.56}{}{1}
\resultdef{base_rig/rig_bb21_P5_edmcgs40k_evcorr}{ssim}{0.911}{}{1}
\resultdef{base_rig/rig_bb21_P5_edmcgs40k_evcorr}{train_minutes}{32}{}{1}
\resultdef{base_rig/rig_cfb14_C_4dgs14k}{lpips}{0.154}{}{1}
\resultdef{base_rig/rig_cfb14_C_4dgs14k}{mask_lpips}{0.250}{}{1}
\resultdef{base_rig/rig_cfb14_C_4dgs14k}{mask_psnr}{23.28}{}{1}
\resultdef{base_rig/rig_cfb14_C_4dgs14k}{mask_ssim}{0.676}{}{1}
\resultdef{base_rig/rig_cfb14_C_4dgs14k}{mid_lpips}{0.159}{}{1}
\resultdef{base_rig/rig_cfb14_C_4dgs14k}{mid_mask_lpips}{0.261}{}{1}
\resultdef{base_rig/rig_cfb14_C_4dgs14k}{mid_mask_psnr}{22.47}{}{1}
\resultdef{base_rig/rig_cfb14_C_4dgs14k}{mid_mask_ssim}{0.656}{}{1}
\resultdef{base_rig/rig_cfb14_C_4dgs14k}{mid_psnr}{26.92}{}{1}
\resultdef{base_rig/rig_cfb14_C_4dgs14k}{mid_ssim}{0.856}{}{1}
\resultdef{base_rig/rig_cfb14_C_4dgs14k}{psnr}{27.86}{}{1}
\resultdef{base_rig/rig_cfb14_C_4dgs14k}{ssim}{0.866}{}{1}
\resultdef{base_rig/rig_cfb14_C_4dgs14k}{train_minutes}{32}{}{1}
\resultdef{base_rig/rig_cfb14_C_def3dgs20k}{lpips}{0.090}{}{1}
\resultdef{base_rig/rig_cfb14_C_def3dgs20k}{mask_lpips}{0.140}{}{1}
\resultdef{base_rig/rig_cfb14_C_def3dgs20k}{mask_psnr}{26.64}{}{1}
\resultdef{base_rig/rig_cfb14_C_def3dgs20k}{mask_ssim}{0.765}{}{1}
\resultdef{base_rig/rig_cfb14_C_def3dgs20k}{mid_lpips}{0.095}{}{1}
\resultdef{base_rig/rig_cfb14_C_def3dgs20k}{mid_mask_lpips}{0.151}{}{1}
\resultdef{base_rig/rig_cfb14_C_def3dgs20k}{mid_mask_psnr}{25.72}{}{1}
\resultdef{base_rig/rig_cfb14_C_def3dgs20k}{mid_mask_ssim}{0.741}{}{1}
\resultdef{base_rig/rig_cfb14_C_def3dgs20k}{mid_psnr}{31.05}{}{1}
\resultdef{base_rig/rig_cfb14_C_def3dgs20k}{mid_ssim}{0.906}{}{1}
\resultdef{base_rig/rig_cfb14_C_def3dgs20k}{psnr}{31.92}{}{1}
\resultdef{base_rig/rig_cfb14_C_def3dgs20k}{ssim}{0.912}{}{1}
\resultdef{base_rig/rig_cfb14_C_def3dgs20k}{train_minutes}{17}{}{1}
\resultdef{base_rig/rig_cfb14_C_edmcgs40k_evcorr}{iter_ms_p50}{41}{}{1}
\resultdef{base_rig/rig_cfb14_C_edmcgs40k_evcorr}{iter_ms_p95}{171}{}{1}
\resultdef{base_rig/rig_cfb14_C_edmcgs40k_evcorr}{lpips}{0.171}{}{1}
\resultdef{base_rig/rig_cfb14_C_edmcgs40k_evcorr}{mask_lpips}{0.301}{}{1}
\resultdef{base_rig/rig_cfb14_C_edmcgs40k_evcorr}{mask_psnr}{25.48}{}{1}
\resultdef{base_rig/rig_cfb14_C_edmcgs40k_evcorr}{mask_ssim}{0.737}{}{1}
\resultdef{base_rig/rig_cfb14_C_edmcgs40k_evcorr}{mid_lpips}{0.173}{}{1}
\resultdef{base_rig/rig_cfb14_C_edmcgs40k_evcorr}{mid_mask_lpips}{0.305}{}{1}
\resultdef{base_rig/rig_cfb14_C_edmcgs40k_evcorr}{mid_mask_psnr}{24.98}{}{1}
\resultdef{base_rig/rig_cfb14_C_edmcgs40k_evcorr}{mid_mask_ssim}{0.727}{}{1}
\resultdef{base_rig/rig_cfb14_C_edmcgs40k_evcorr}{mid_psnr}{30.24}{}{1}
\resultdef{base_rig/rig_cfb14_C_edmcgs40k_evcorr}{mid_ssim}{0.896}{}{1}
\resultdef{base_rig/rig_cfb14_C_edmcgs40k_evcorr}{n_dynamic}{4078}{}{1}
\resultdef{base_rig/rig_cfb14_C_edmcgs40k_evcorr}{n_static}{0}{}{1}
\resultdef{base_rig/rig_cfb14_C_edmcgs40k_evcorr}{psnr}{30.71}{}{1}
\resultdef{base_rig/rig_cfb14_C_edmcgs40k_evcorr}{ssim}{0.900}{}{1}
\resultdef{base_rig/rig_cfb14_C_edmcgs40k_evcorr}{train_minutes}{48}{}{1}
\resultdef{base_rig/rig_fb16_C_4dgs14k}{lpips}{0.146}{}{1}
\resultdef{base_rig/rig_fb16_C_4dgs14k}{mask_lpips}{0.169}{}{1}
\resultdef{base_rig/rig_fb16_C_4dgs14k}{mask_psnr}{22.52}{}{1}
\resultdef{base_rig/rig_fb16_C_4dgs14k}{mask_ssim}{0.704}{}{1}
\resultdef{base_rig/rig_fb16_C_4dgs14k}{mid_lpips}{0.154}{}{1}
\resultdef{base_rig/rig_fb16_C_4dgs14k}{mid_mask_lpips}{0.183}{}{1}
\resultdef{base_rig/rig_fb16_C_4dgs14k}{mid_mask_psnr}{21.33}{}{1}
\resultdef{base_rig/rig_fb16_C_4dgs14k}{mid_mask_ssim}{0.680}{}{1}
\resultdef{base_rig/rig_fb16_C_4dgs14k}{mid_psnr}{26.22}{}{1}
\resultdef{base_rig/rig_fb16_C_4dgs14k}{mid_ssim}{0.863}{}{1}
\resultdef{base_rig/rig_fb16_C_4dgs14k}{psnr}{27.26}{}{1}
\resultdef{base_rig/rig_fb16_C_4dgs14k}{ssim}{0.869}{}{1}
\resultdef{base_rig/rig_fb16_C_4dgs14k}{train_minutes}{30}{}{1}
\resultdef{base_rig/rig_fb16_C_def3dgs20k}{lpips}{0.107}{}{1}
\resultdef{base_rig/rig_fb16_C_def3dgs20k}{mask_lpips}{0.107}{}{1}
\resultdef{base_rig/rig_fb16_C_def3dgs20k}{mask_psnr}{25.37}{}{1}
\resultdef{base_rig/rig_fb16_C_def3dgs20k}{mask_ssim}{0.784}{}{1}
\resultdef{base_rig/rig_fb16_C_def3dgs20k}{mid_lpips}{0.113}{}{1}
\resultdef{base_rig/rig_fb16_C_def3dgs20k}{mid_mask_lpips}{0.118}{}{1}
\resultdef{base_rig/rig_fb16_C_def3dgs20k}{mid_mask_psnr}{24.48}{}{1}
\resultdef{base_rig/rig_fb16_C_def3dgs20k}{mid_mask_ssim}{0.767}{}{1}
\resultdef{base_rig/rig_fb16_C_def3dgs20k}{mid_psnr}{29.42}{}{1}
\resultdef{base_rig/rig_fb16_C_def3dgs20k}{mid_ssim}{0.899}{}{1}
\resultdef{base_rig/rig_fb16_C_def3dgs20k}{psnr}{30.26}{}{1}
\resultdef{base_rig/rig_fb16_C_def3dgs20k}{ssim}{0.905}{}{1}
\resultdef{base_rig/rig_fb16_C_def3dgs20k}{train_minutes}{14}{}{1}
\resultdef{base_rig/rig_fb16_C_edmcgs40k_evcorr}{iter_ms_p50}{34}{}{1}
\resultdef{base_rig/rig_fb16_C_edmcgs40k_evcorr}{iter_ms_p95}{143}{}{1}
\resultdef{base_rig/rig_fb16_C_edmcgs40k_evcorr}{lpips}{0.155}{}{1}
\resultdef{base_rig/rig_fb16_C_edmcgs40k_evcorr}{mask_lpips}{0.176}{}{1}
\resultdef{base_rig/rig_fb16_C_edmcgs40k_evcorr}{mask_psnr}{25.50}{}{1}
\resultdef{base_rig/rig_fb16_C_edmcgs40k_evcorr}{mask_ssim}{0.781}{}{1}
\resultdef{base_rig/rig_fb16_C_edmcgs40k_evcorr}{mid_lpips}{0.159}{}{1}
\resultdef{base_rig/rig_fb16_C_edmcgs40k_evcorr}{mid_mask_lpips}{0.183}{}{1}
\resultdef{base_rig/rig_fb16_C_edmcgs40k_evcorr}{mid_mask_psnr}{24.73}{}{1}
\resultdef{base_rig/rig_fb16_C_edmcgs40k_evcorr}{mid_mask_ssim}{0.768}{}{1}
\resultdef{base_rig/rig_fb16_C_edmcgs40k_evcorr}{mid_psnr}{29.65}{}{1}
\resultdef{base_rig/rig_fb16_C_edmcgs40k_evcorr}{mid_ssim}{0.897}{}{1}
\resultdef{base_rig/rig_fb16_C_edmcgs40k_evcorr}{n_dynamic}{19130}{}{1}
\resultdef{base_rig/rig_fb16_C_edmcgs40k_evcorr}{n_static}{0}{}{1}
\resultdef{base_rig/rig_fb16_C_edmcgs40k_evcorr}{psnr}{30.38}{}{1}
\resultdef{base_rig/rig_fb16_C_edmcgs40k_evcorr}{ssim}{0.901}{}{1}
\resultdef{base_rig/rig_fb16_C_edmcgs40k_evcorr}{train_minutes}{39}{}{1}
\resultdef{base_rig/rig_k21_C_4dgs14k}{lpips}{0.108}{}{1}
\resultdef{base_rig/rig_k21_C_4dgs14k}{mask_lpips}{0.227}{}{1}
\resultdef{base_rig/rig_k21_C_4dgs14k}{mask_psnr}{17.48}{}{1}
\resultdef{base_rig/rig_k21_C_4dgs14k}{mask_ssim}{0.626}{}{1}
\resultdef{base_rig/rig_k21_C_4dgs14k}{mid_lpips}{0.111}{}{1}
\resultdef{base_rig/rig_k21_C_4dgs14k}{mid_mask_lpips}{0.238}{}{1}
\resultdef{base_rig/rig_k21_C_4dgs14k}{mid_mask_psnr}{17.04}{}{1}
\resultdef{base_rig/rig_k21_C_4dgs14k}{mid_mask_ssim}{0.613}{}{1}
\resultdef{base_rig/rig_k21_C_4dgs14k}{mid_psnr}{24.95}{}{1}
\resultdef{base_rig/rig_k21_C_4dgs14k}{mid_ssim}{0.904}{}{1}
\resultdef{base_rig/rig_k21_C_4dgs14k}{psnr}{25.35}{}{1}
\resultdef{base_rig/rig_k21_C_4dgs14k}{ssim}{0.906}{}{1}
\resultdef{base_rig/rig_k21_C_4dgs14k}{train_minutes}{30}{}{1}
\resultdef{base_rig/rig_k21_C_def3dgs20k}{lpips}{0.067}{}{1}
\resultdef{base_rig/rig_k21_C_def3dgs20k}{mask_lpips}{0.169}{}{1}
\resultdef{base_rig/rig_k21_C_def3dgs20k}{mask_psnr}{19.75}{}{1}
\resultdef{base_rig/rig_k21_C_def3dgs20k}{mask_ssim}{0.705}{}{1}
\resultdef{base_rig/rig_k21_C_def3dgs20k}{mid_lpips}{0.070}{}{1}
\resultdef{base_rig/rig_k21_C_def3dgs20k}{mid_mask_lpips}{0.182}{}{1}
\resultdef{base_rig/rig_k21_C_def3dgs20k}{mid_mask_psnr}{19.00}{}{1}
\resultdef{base_rig/rig_k21_C_def3dgs20k}{mid_mask_ssim}{0.684}{}{1}
\resultdef{base_rig/rig_k21_C_def3dgs20k}{mid_psnr}{27.03}{}{1}
\resultdef{base_rig/rig_k21_C_def3dgs20k}{mid_ssim}{0.928}{}{1}
\resultdef{base_rig/rig_k21_C_def3dgs20k}{psnr}{27.70}{}{1}
\resultdef{base_rig/rig_k21_C_def3dgs20k}{ssim}{0.931}{}{1}
\resultdef{base_rig/rig_k21_C_def3dgs20k}{train_minutes}{15}{}{1}
\resultdef{base_rig/rig_k21_C_ed3dgs30k_evcorr}{iter_ms_p50}{69}{}{1}
\resultdef{base_rig/rig_k21_C_ed3dgs30k_evcorr}{iter_ms_p95}{125}{}{1}
\resultdef{base_rig/rig_k21_C_ed3dgs30k_evcorr}{lpips}{0.065}{}{1}
\resultdef{base_rig/rig_k21_C_ed3dgs30k_evcorr}{mask_lpips}{0.162}{}{1}
\resultdef{base_rig/rig_k21_C_ed3dgs30k_evcorr}{mask_psnr}{22.91}{}{1}
\resultdef{base_rig/rig_k21_C_ed3dgs30k_evcorr}{mask_ssim}{0.763}{}{1}
\resultdef{base_rig/rig_k21_C_ed3dgs30k_evcorr}{mid_lpips}{0.066}{}{1}
\resultdef{base_rig/rig_k21_C_ed3dgs30k_evcorr}{mid_mask_lpips}{0.168}{}{1}
\resultdef{base_rig/rig_k21_C_ed3dgs30k_evcorr}{mid_mask_psnr}{22.76}{}{1}
\resultdef{base_rig/rig_k21_C_ed3dgs30k_evcorr}{mid_mask_ssim}{0.757}{}{1}
\resultdef{base_rig/rig_k21_C_ed3dgs30k_evcorr}{mid_psnr}{30.44}{}{1}
\resultdef{base_rig/rig_k21_C_ed3dgs30k_evcorr}{mid_ssim}{0.938}{}{1}
\resultdef{base_rig/rig_k21_C_ed3dgs30k_evcorr}{n_dynamic}{23630}{}{1}
\resultdef{base_rig/rig_k21_C_ed3dgs30k_evcorr}{n_static}{200976}{}{1}
\resultdef{base_rig/rig_k21_C_ed3dgs30k_evcorr}{psnr}{30.54}{}{1}
\resultdef{base_rig/rig_k21_C_ed3dgs30k_evcorr}{ssim}{0.939}{}{1}
\resultdef{base_rig/rig_k21_C_ed3dgs30k_evcorr}{train_minutes}{49}{}{1}
\resultdef{base_rig/rig_k21_C_edmcgs40k_evcorr}{iter_ms_p50}{25}{}{1}
\resultdef{base_rig/rig_k21_C_edmcgs40k_evcorr}{iter_ms_p95}{97}{}{1}
\resultdef{base_rig/rig_k21_C_edmcgs40k_evcorr}{lpips}{0.115}{}{1}
\resultdef{base_rig/rig_k21_C_edmcgs40k_evcorr}{mask_lpips}{0.224}{}{1}
\resultdef{base_rig/rig_k21_C_edmcgs40k_evcorr}{mask_psnr}{19.91}{}{1}
\resultdef{base_rig/rig_k21_C_edmcgs40k_evcorr}{mask_ssim}{0.708}{}{1}
\resultdef{base_rig/rig_k21_C_edmcgs40k_evcorr}{mid_lpips}{0.116}{}{1}
\resultdef{base_rig/rig_k21_C_edmcgs40k_evcorr}{mid_mask_lpips}{0.229}{}{1}
\resultdef{base_rig/rig_k21_C_edmcgs40k_evcorr}{mid_mask_psnr}{19.51}{}{1}
\resultdef{base_rig/rig_k21_C_edmcgs40k_evcorr}{mid_mask_ssim}{0.695}{}{1}
\resultdef{base_rig/rig_k21_C_edmcgs40k_evcorr}{mid_psnr}{27.36}{}{1}
\resultdef{base_rig/rig_k21_C_edmcgs40k_evcorr}{mid_ssim}{0.915}{}{1}
\resultdef{base_rig/rig_k21_C_edmcgs40k_evcorr}{n_dynamic}{29455}{}{1}
\resultdef{base_rig/rig_k21_C_edmcgs40k_evcorr}{n_static}{0}{}{1}
\resultdef{base_rig/rig_k21_C_edmcgs40k_evcorr}{psnr}{27.68}{}{1}
\resultdef{base_rig/rig_k21_C_edmcgs40k_evcorr}{ssim}{0.917}{}{1}
\resultdef{base_rig/rig_k21_C_edmcgs40k_evcorr}{train_minutes}{24}{}{1}
\resultdef{base_rig/rig_k21_P5_4dgs14k}{lpips}{0.097}{}{1}
\resultdef{base_rig/rig_k21_P5_4dgs14k}{mask_lpips}{0.186}{}{1}
\resultdef{base_rig/rig_k21_P5_4dgs14k}{mask_psnr}{19.45}{}{1}
\resultdef{base_rig/rig_k21_P5_4dgs14k}{mask_ssim}{0.697}{}{1}
\resultdef{base_rig/rig_k21_P5_4dgs14k}{mid_lpips}{0.097}{}{1}
\resultdef{base_rig/rig_k21_P5_4dgs14k}{mid_mask_lpips}{0.186}{}{1}
\resultdef{base_rig/rig_k21_P5_4dgs14k}{mid_mask_psnr}{19.45}{}{1}
\resultdef{base_rig/rig_k21_P5_4dgs14k}{mid_mask_ssim}{0.697}{}{1}
\resultdef{base_rig/rig_k21_P5_4dgs14k}{mid_psnr}{27.29}{}{1}
\resultdef{base_rig/rig_k21_P5_4dgs14k}{mid_ssim}{0.919}{}{1}
\resultdef{base_rig/rig_k21_P5_4dgs14k}{psnr}{27.29}{}{1}
\resultdef{base_rig/rig_k21_P5_4dgs14k}{ssim}{0.919}{}{1}
\resultdef{base_rig/rig_k21_P5_4dgs14k}{train_minutes}{36}{}{1}
\resultdef{base_rig/rig_k21_P5_def3dgs20k}{lpips}{0.063}{}{1}
\resultdef{base_rig/rig_k21_P5_def3dgs20k}{mask_lpips}{0.151}{}{1}
\resultdef{base_rig/rig_k21_P5_def3dgs20k}{mask_psnr}{20.78}{}{1}
\resultdef{base_rig/rig_k21_P5_def3dgs20k}{mask_ssim}{0.751}{}{1}
\resultdef{base_rig/rig_k21_P5_def3dgs20k}{mid_lpips}{0.063}{}{1}
\resultdef{base_rig/rig_k21_P5_def3dgs20k}{mid_mask_lpips}{0.151}{}{1}
\resultdef{base_rig/rig_k21_P5_def3dgs20k}{mid_mask_psnr}{20.78}{}{1}
\resultdef{base_rig/rig_k21_P5_def3dgs20k}{mid_mask_ssim}{0.751}{}{1}
\resultdef{base_rig/rig_k21_P5_def3dgs20k}{mid_psnr}{28.63}{}{1}
\resultdef{base_rig/rig_k21_P5_def3dgs20k}{mid_ssim}{0.938}{}{1}
\resultdef{base_rig/rig_k21_P5_def3dgs20k}{psnr}{28.63}{}{1}
\resultdef{base_rig/rig_k21_P5_def3dgs20k}{ssim}{0.938}{}{1}
\resultdef{base_rig/rig_k21_P5_def3dgs20k}{train_minutes}{13}{}{1}
\resultdef{base_rig/rig_k21_P5_edmcgs40k_evcorr}{iter_ms_p50}{28}{}{1}
\resultdef{base_rig/rig_k21_P5_edmcgs40k_evcorr}{iter_ms_p95}{89}{}{1}
\resultdef{base_rig/rig_k21_P5_edmcgs40k_evcorr}{lpips}{0.114}{}{1}
\resultdef{base_rig/rig_k21_P5_edmcgs40k_evcorr}{mask_lpips}{0.224}{}{1}
\resultdef{base_rig/rig_k21_P5_edmcgs40k_evcorr}{mask_psnr}{20.41}{}{1}
\resultdef{base_rig/rig_k21_P5_edmcgs40k_evcorr}{mask_ssim}{0.733}{}{1}
\resultdef{base_rig/rig_k21_P5_edmcgs40k_evcorr}{mid_lpips}{0.114}{}{1}
\resultdef{base_rig/rig_k21_P5_edmcgs40k_evcorr}{mid_mask_lpips}{0.224}{}{1}
\resultdef{base_rig/rig_k21_P5_edmcgs40k_evcorr}{mid_mask_psnr}{20.41}{}{1}
\resultdef{base_rig/rig_k21_P5_edmcgs40k_evcorr}{mid_mask_ssim}{0.733}{}{1}
\resultdef{base_rig/rig_k21_P5_edmcgs40k_evcorr}{mid_psnr}{28.15}{}{1}
\resultdef{base_rig/rig_k21_P5_edmcgs40k_evcorr}{mid_ssim}{0.921}{}{1}
\resultdef{base_rig/rig_k21_P5_edmcgs40k_evcorr}{n_dynamic}{27359}{}{1}
\resultdef{base_rig/rig_k21_P5_edmcgs40k_evcorr}{n_static}{0}{}{1}
\resultdef{base_rig/rig_k21_P5_edmcgs40k_evcorr}{psnr}{28.15}{}{1}
\resultdef{base_rig/rig_k21_P5_edmcgs40k_evcorr}{ssim}{0.921}{}{1}
\resultdef{base_rig/rig_k21_P5_edmcgs40k_evcorr}{train_minutes}{29}{}{1}
\resultdef{base_rig/rig_o58_C_4dgs14k}{lpips}{0.070}{}{1}
\resultdef{base_rig/rig_o58_C_4dgs14k}{mask_lpips}{0.149}{}{1}
\resultdef{base_rig/rig_o58_C_4dgs14k}{mask_psnr}{20.93}{}{1}
\resultdef{base_rig/rig_o58_C_4dgs14k}{mask_ssim}{0.666}{}{1}
\resultdef{base_rig/rig_o58_C_4dgs14k}{mid_lpips}{0.071}{}{1}
\resultdef{base_rig/rig_o58_C_4dgs14k}{mid_mask_lpips}{0.163}{}{1}
\resultdef{base_rig/rig_o58_C_4dgs14k}{mid_mask_psnr}{20.05}{}{1}
\resultdef{base_rig/rig_o58_C_4dgs14k}{mid_mask_ssim}{0.640}{}{1}
\resultdef{base_rig/rig_o58_C_4dgs14k}{mid_psnr}{29.40}{}{1}
\resultdef{base_rig/rig_o58_C_4dgs14k}{mid_ssim}{0.926}{}{1}
\resultdef{base_rig/rig_o58_C_4dgs14k}{psnr}{30.07}{}{1}
\resultdef{base_rig/rig_o58_C_4dgs14k}{ssim}{0.928}{}{1}
\resultdef{base_rig/rig_o58_C_4dgs14k}{train_minutes}{35}{}{1}
\resultdef{base_rig/rig_o58_C_def3dgs20k}{lpips}{0.036}{}{1}
\resultdef{base_rig/rig_o58_C_def3dgs20k}{mask_lpips}{0.087}{}{1}
\resultdef{base_rig/rig_o58_C_def3dgs20k}{mask_psnr}{24.29}{}{1}
\resultdef{base_rig/rig_o58_C_def3dgs20k}{mask_ssim}{0.769}{}{1}
\resultdef{base_rig/rig_o58_C_def3dgs20k}{mid_lpips}{0.037}{}{1}
\resultdef{base_rig/rig_o58_C_def3dgs20k}{mid_mask_lpips}{0.097}{}{1}
\resultdef{base_rig/rig_o58_C_def3dgs20k}{mid_mask_psnr}{23.35}{}{1}
\resultdef{base_rig/rig_o58_C_def3dgs20k}{mid_mask_ssim}{0.743}{}{1}
\resultdef{base_rig/rig_o58_C_def3dgs20k}{mid_psnr}{32.47}{}{1}
\resultdef{base_rig/rig_o58_C_def3dgs20k}{mid_ssim}{0.949}{}{1}
\resultdef{base_rig/rig_o58_C_def3dgs20k}{psnr}{33.19}{}{1}
\resultdef{base_rig/rig_o58_C_def3dgs20k}{ssim}{0.951}{}{1}
\resultdef{base_rig/rig_o58_C_def3dgs20k}{train_minutes}{15}{}{1}
\resultdef{base_rig/rig_o58_C_edmcgs40k_evcorr}{iter_ms_p50}{30}{}{1}
\resultdef{base_rig/rig_o58_C_edmcgs40k_evcorr}{iter_ms_p95}{102}{}{1}
\resultdef{base_rig/rig_o58_C_edmcgs40k_evcorr}{lpips}{0.088}{}{1}
\resultdef{base_rig/rig_o58_C_edmcgs40k_evcorr}{mask_lpips}{0.165}{}{1}
\resultdef{base_rig/rig_o58_C_edmcgs40k_evcorr}{mask_psnr}{24.71}{}{1}
\resultdef{base_rig/rig_o58_C_edmcgs40k_evcorr}{mask_ssim}{0.780}{}{1}
\resultdef{base_rig/rig_o58_C_edmcgs40k_evcorr}{mid_lpips}{0.089}{}{1}
\resultdef{base_rig/rig_o58_C_edmcgs40k_evcorr}{mid_mask_lpips}{0.172}{}{1}
\resultdef{base_rig/rig_o58_C_edmcgs40k_evcorr}{mid_mask_psnr}{24.32}{}{1}
\resultdef{base_rig/rig_o58_C_edmcgs40k_evcorr}{mid_mask_ssim}{0.769}{}{1}
\resultdef{base_rig/rig_o58_C_edmcgs40k_evcorr}{mid_psnr}{32.50}{}{1}
\resultdef{base_rig/rig_o58_C_edmcgs40k_evcorr}{mid_ssim}{0.936}{}{1}
\resultdef{base_rig/rig_o58_C_edmcgs40k_evcorr}{n_dynamic}{28635}{}{1}
\resultdef{base_rig/rig_o58_C_edmcgs40k_evcorr}{n_static}{0}{}{1}
\resultdef{base_rig/rig_o58_C_edmcgs40k_evcorr}{psnr}{32.75}{}{1}
\resultdef{base_rig/rig_o58_C_edmcgs40k_evcorr}{ssim}{0.937}{}{1}
\resultdef{base_rig/rig_o58_C_edmcgs40k_evcorr}{train_minutes}{32}{}{1}
\resultdef{base_rig/rig_o58_P5_4dgs14k}{lpips}{0.063}{}{1}
\resultdef{base_rig/rig_o58_P5_4dgs14k}{mask_lpips}{0.091}{}{1}
\resultdef{base_rig/rig_o58_P5_4dgs14k}{mask_psnr}{25.59}{}{1}
\resultdef{base_rig/rig_o58_P5_4dgs14k}{mask_ssim}{0.791}{}{1}
\resultdef{base_rig/rig_o58_P5_4dgs14k}{mid_lpips}{0.063}{}{1}
\resultdef{base_rig/rig_o58_P5_4dgs14k}{mid_mask_lpips}{0.091}{}{1}
\resultdef{base_rig/rig_o58_P5_4dgs14k}{mid_mask_psnr}{25.59}{}{1}
\resultdef{base_rig/rig_o58_P5_4dgs14k}{mid_mask_ssim}{0.791}{}{1}
\resultdef{base_rig/rig_o58_P5_4dgs14k}{mid_psnr}{33.53}{}{1}
\resultdef{base_rig/rig_o58_P5_4dgs14k}{mid_ssim}{0.942}{}{1}
\resultdef{base_rig/rig_o58_P5_4dgs14k}{psnr}{33.53}{}{1}
\resultdef{base_rig/rig_o58_P5_4dgs14k}{ssim}{0.942}{}{1}
\resultdef{base_rig/rig_o58_P5_4dgs14k}{train_minutes}{35}{}{1}
\resultdef{base_rig/rig_o58_P5_def3dgs20k}{lpips}{0.035}{}{1}
\resultdef{base_rig/rig_o58_P5_def3dgs20k}{mask_lpips}{0.076}{}{1}
\resultdef{base_rig/rig_o58_P5_def3dgs20k}{mask_psnr}{26.55}{}{1}
\resultdef{base_rig/rig_o58_P5_def3dgs20k}{mask_ssim}{0.831}{}{1}
\resultdef{base_rig/rig_o58_P5_def3dgs20k}{mid_lpips}{0.035}{}{1}
\resultdef{base_rig/rig_o58_P5_def3dgs20k}{mid_mask_lpips}{0.076}{}{1}
\resultdef{base_rig/rig_o58_P5_def3dgs20k}{mid_mask_psnr}{26.55}{}{1}
\resultdef{base_rig/rig_o58_P5_def3dgs20k}{mid_mask_ssim}{0.831}{}{1}
\resultdef{base_rig/rig_o58_P5_def3dgs20k}{mid_psnr}{34.96}{}{1}
\resultdef{base_rig/rig_o58_P5_def3dgs20k}{mid_ssim}{0.958}{}{1}
\resultdef{base_rig/rig_o58_P5_def3dgs20k}{psnr}{34.96}{}{1}
\resultdef{base_rig/rig_o58_P5_def3dgs20k}{ssim}{0.958}{}{1}
\resultdef{base_rig/rig_o58_P5_def3dgs20k}{train_minutes}{15}{}{1}
\resultdef{base_rig/rig_o58_P5_edmcgs40k_evcorr}{iter_ms_p50}{28}{}{1}
\resultdef{base_rig/rig_o58_P5_edmcgs40k_evcorr}{iter_ms_p95}{86}{}{1}
\resultdef{base_rig/rig_o58_P5_edmcgs40k_evcorr}{lpips}{0.087}{}{1}
\resultdef{base_rig/rig_o58_P5_edmcgs40k_evcorr}{mask_lpips}{0.160}{}{1}
\resultdef{base_rig/rig_o58_P5_edmcgs40k_evcorr}{mask_psnr}{25.58}{}{1}
\resultdef{base_rig/rig_o58_P5_edmcgs40k_evcorr}{mask_ssim}{0.800}{}{1}
\resultdef{base_rig/rig_o58_P5_edmcgs40k_evcorr}{mid_lpips}{0.087}{}{1}
\resultdef{base_rig/rig_o58_P5_edmcgs40k_evcorr}{mid_mask_lpips}{0.160}{}{1}
\resultdef{base_rig/rig_o58_P5_edmcgs40k_evcorr}{mid_mask_psnr}{25.58}{}{1}
\resultdef{base_rig/rig_o58_P5_edmcgs40k_evcorr}{mid_mask_ssim}{0.800}{}{1}
\resultdef{base_rig/rig_o58_P5_edmcgs40k_evcorr}{mid_psnr}{33.32}{}{1}
\resultdef{base_rig/rig_o58_P5_edmcgs40k_evcorr}{mid_ssim}{0.939}{}{1}
\resultdef{base_rig/rig_o58_P5_edmcgs40k_evcorr}{n_dynamic}{29106}{}{1}
\resultdef{base_rig/rig_o58_P5_edmcgs40k_evcorr}{n_static}{0}{}{1}
\resultdef{base_rig/rig_o58_P5_edmcgs40k_evcorr}{psnr}{33.32}{}{1}
\resultdef{base_rig/rig_o58_P5_edmcgs40k_evcorr}{ssim}{0.939}{}{1}
\resultdef{base_rig/rig_o58_P5_edmcgs40k_evcorr}{train_minutes}{30}{}{1}
\resultdef{base_rig/rig_pp20_C_ed3dgs30k_evcorr}{iter_ms_p50}{103}{}{1}
\resultdef{base_rig/rig_pp20_C_ed3dgs30k_evcorr}{iter_ms_p95}{176}{}{1}
\resultdef{base_rig/rig_pp20_C_ed3dgs30k_evcorr}{lpips}{0.098}{}{1}
\resultdef{base_rig/rig_pp20_C_ed3dgs30k_evcorr}{mask_lpips}{0.203}{}{1}
\resultdef{base_rig/rig_pp20_C_ed3dgs30k_evcorr}{mask_psnr}{20.53}{}{1}
\resultdef{base_rig/rig_pp20_C_ed3dgs30k_evcorr}{mask_ssim}{0.798}{}{1}
\resultdef{base_rig/rig_pp20_C_ed3dgs30k_evcorr}{mid_lpips}{0.102}{}{1}
\resultdef{base_rig/rig_pp20_C_ed3dgs30k_evcorr}{mid_mask_lpips}{0.208}{}{1}
\resultdef{base_rig/rig_pp20_C_ed3dgs30k_evcorr}{mid_mask_psnr}{20.23}{}{1}
\resultdef{base_rig/rig_pp20_C_ed3dgs30k_evcorr}{mid_mask_ssim}{0.792}{}{1}
\resultdef{base_rig/rig_pp20_C_ed3dgs30k_evcorr}{mid_psnr}{28.42}{}{1}
\resultdef{base_rig/rig_pp20_C_ed3dgs30k_evcorr}{mid_ssim}{0.939}{}{1}
\resultdef{base_rig/rig_pp20_C_ed3dgs30k_evcorr}{n_dynamic}{32971}{}{1}
\resultdef{base_rig/rig_pp20_C_ed3dgs30k_evcorr}{n_static}{196519}{}{1}
\resultdef{base_rig/rig_pp20_C_ed3dgs30k_evcorr}{psnr}{28.85}{}{1}
\resultdef{base_rig/rig_pp20_C_ed3dgs30k_evcorr}{ssim}{0.940}{}{1}
\resultdef{base_rig/rig_pp20_C_ed3dgs30k_evcorr}{train_minutes}{80}{}{1}
\resultdef{base_rig/rig_r3_C_4dgs14k}{lpips}{0.110}{}{1}
\resultdef{base_rig/rig_r3_C_4dgs14k}{mask_lpips}{0.216}{}{1}
\resultdef{base_rig/rig_r3_C_4dgs14k}{mask_psnr}{17.08}{}{1}
\resultdef{base_rig/rig_r3_C_4dgs14k}{mask_ssim}{0.600}{}{1}
\resultdef{base_rig/rig_r3_C_4dgs14k}{mid_lpips}{0.117}{}{1}
\resultdef{base_rig/rig_r3_C_4dgs14k}{mid_mask_lpips}{0.238}{}{1}
\resultdef{base_rig/rig_r3_C_4dgs14k}{mid_mask_psnr}{16.02}{}{1}
\resultdef{base_rig/rig_r3_C_4dgs14k}{mid_mask_ssim}{0.569}{}{1}
\resultdef{base_rig/rig_r3_C_4dgs14k}{mid_psnr}{23.97}{}{1}
\resultdef{base_rig/rig_r3_C_4dgs14k}{mid_ssim}{0.895}{}{1}
\resultdef{base_rig/rig_r3_C_4dgs14k}{psnr}{25.00}{}{1}
\resultdef{base_rig/rig_r3_C_4dgs14k}{ssim}{0.901}{}{1}
\resultdef{base_rig/rig_r3_C_4dgs14k}{train_minutes}{49}{}{1}
\resultdef{base_rig/rig_r3_C_def3dgs20k}{lpips}{0.073}{}{1}
\resultdef{base_rig/rig_r3_C_def3dgs20k}{mask_lpips}{0.179}{}{1}
\resultdef{base_rig/rig_r3_C_def3dgs20k}{mask_psnr}{17.41}{}{1}
\resultdef{base_rig/rig_r3_C_def3dgs20k}{mask_ssim}{0.636}{}{1}
\resultdef{base_rig/rig_r3_C_def3dgs20k}{mid_lpips}{0.079}{}{1}
\resultdef{base_rig/rig_r3_C_def3dgs20k}{mid_mask_lpips}{0.200}{}{1}
\resultdef{base_rig/rig_r3_C_def3dgs20k}{mid_mask_psnr}{16.62}{}{1}
\resultdef{base_rig/rig_r3_C_def3dgs20k}{mid_mask_ssim}{0.609}{}{1}
\resultdef{base_rig/rig_r3_C_def3dgs20k}{mid_psnr}{24.74}{}{1}
\resultdef{base_rig/rig_r3_C_def3dgs20k}{mid_ssim}{0.916}{}{1}
\resultdef{base_rig/rig_r3_C_def3dgs20k}{psnr}{25.54}{}{1}
\resultdef{base_rig/rig_r3_C_def3dgs20k}{ssim}{0.920}{}{1}
\resultdef{base_rig/rig_r3_C_def3dgs20k}{train_minutes}{20}{}{1}
\resultdef{base_rig/rig_r3_C_ed3dgs30k_evcorr}{iter_ms_p50}{78}{}{1}
\resultdef{base_rig/rig_r3_C_ed3dgs30k_evcorr}{iter_ms_p95}{130}{}{1}
\resultdef{base_rig/rig_r3_C_ed3dgs30k_evcorr}{lpips}{0.070}{}{1}
\resultdef{base_rig/rig_r3_C_ed3dgs30k_evcorr}{mask_lpips}{0.174}{}{1}
\resultdef{base_rig/rig_r3_C_ed3dgs30k_evcorr}{mask_psnr}{21.10}{}{1}
\resultdef{base_rig/rig_r3_C_ed3dgs30k_evcorr}{mask_ssim}{0.715}{}{1}
\resultdef{base_rig/rig_r3_C_ed3dgs30k_evcorr}{mid_lpips}{0.071}{}{1}
\resultdef{base_rig/rig_r3_C_ed3dgs30k_evcorr}{mid_mask_lpips}{0.178}{}{1}
\resultdef{base_rig/rig_r3_C_ed3dgs30k_evcorr}{mid_mask_psnr}{20.81}{}{1}
\resultdef{base_rig/rig_r3_C_ed3dgs30k_evcorr}{mid_mask_ssim}{0.707}{}{1}
\resultdef{base_rig/rig_r3_C_ed3dgs30k_evcorr}{mid_psnr}{28.69}{}{1}
\resultdef{base_rig/rig_r3_C_ed3dgs30k_evcorr}{mid_ssim}{0.930}{}{1}
\resultdef{base_rig/rig_r3_C_ed3dgs30k_evcorr}{n_dynamic}{23229}{}{1}
\resultdef{base_rig/rig_r3_C_ed3dgs30k_evcorr}{n_static}{236004}{}{1}
\resultdef{base_rig/rig_r3_C_ed3dgs30k_evcorr}{psnr}{29.00}{}{1}
\resultdef{base_rig/rig_r3_C_ed3dgs30k_evcorr}{ssim}{0.932}{}{1}
\resultdef{base_rig/rig_r3_C_ed3dgs30k_evcorr}{train_minutes}{48}{}{1}
\resultdef{base_rig/rig_r3_C_ed3dgs30k_uncorrected}{iter_ms_p50}{111}{}{1}
\resultdef{base_rig/rig_r3_C_ed3dgs30k_uncorrected}{iter_ms_p95}{180}{}{1}
\resultdef{base_rig/rig_r3_C_ed3dgs30k_uncorrected}{lpips}{0.075}{}{1}
\resultdef{base_rig/rig_r3_C_ed3dgs30k_uncorrected}{mask_lpips}{0.193}{}{1}
\resultdef{base_rig/rig_r3_C_ed3dgs30k_uncorrected}{mask_psnr}{19.97}{}{1}
\resultdef{base_rig/rig_r3_C_ed3dgs30k_uncorrected}{mask_ssim}{0.683}{}{1}
\resultdef{base_rig/rig_r3_C_ed3dgs30k_uncorrected}{mid_lpips}{0.078}{}{1}
\resultdef{base_rig/rig_r3_C_ed3dgs30k_uncorrected}{mid_mask_lpips}{0.198}{}{1}
\resultdef{base_rig/rig_r3_C_ed3dgs30k_uncorrected}{mid_mask_psnr}{19.60}{}{1}
\resultdef{base_rig/rig_r3_C_ed3dgs30k_uncorrected}{mid_mask_ssim}{0.672}{}{1}
\resultdef{base_rig/rig_r3_C_ed3dgs30k_uncorrected}{mid_psnr}{27.57}{}{1}
\resultdef{base_rig/rig_r3_C_ed3dgs30k_uncorrected}{mid_ssim}{0.925}{}{1}
\resultdef{base_rig/rig_r3_C_ed3dgs30k_uncorrected}{n_dynamic}{26898}{}{1}
\resultdef{base_rig/rig_r3_C_ed3dgs30k_uncorrected}{n_static}{236846}{}{1}
\resultdef{base_rig/rig_r3_C_ed3dgs30k_uncorrected}{psnr}{27.93}{}{1}
\resultdef{base_rig/rig_r3_C_ed3dgs30k_uncorrected}{ssim}{0.926}{}{1}
\resultdef{base_rig/rig_r3_C_ed3dgs30k_uncorrected}{train_minutes}{74}{}{1}
\resultdef{base_rig/rig_r3_C_edmcgs40k_evcorr}{iter_ms_p50}{30}{}{1}
\resultdef{base_rig/rig_r3_C_edmcgs40k_evcorr}{iter_ms_p95}{112}{}{1}
\resultdef{base_rig/rig_r3_C_edmcgs40k_evcorr}{lpips}{0.120}{}{1}
\resultdef{base_rig/rig_r3_C_edmcgs40k_evcorr}{mask_lpips}{0.223}{}{1}
\resultdef{base_rig/rig_r3_C_edmcgs40k_evcorr}{mask_psnr}{18.86}{}{1}
\resultdef{base_rig/rig_r3_C_edmcgs40k_evcorr}{mask_ssim}{0.675}{}{1}
\resultdef{base_rig/rig_r3_C_edmcgs40k_evcorr}{mid_lpips}{0.123}{}{1}
\resultdef{base_rig/rig_r3_C_edmcgs40k_evcorr}{mid_mask_lpips}{0.233}{}{1}
\resultdef{base_rig/rig_r3_C_edmcgs40k_evcorr}{mid_mask_psnr}{18.30}{}{1}
\resultdef{base_rig/rig_r3_C_edmcgs40k_evcorr}{mid_mask_ssim}{0.662}{}{1}
\resultdef{base_rig/rig_r3_C_edmcgs40k_evcorr}{mid_psnr}{26.31}{}{1}
\resultdef{base_rig/rig_r3_C_edmcgs40k_evcorr}{mid_ssim}{0.909}{}{1}
\resultdef{base_rig/rig_r3_C_edmcgs40k_evcorr}{n_dynamic}{27208}{}{1}
\resultdef{base_rig/rig_r3_C_edmcgs40k_evcorr}{n_static}{0}{}{1}
\resultdef{base_rig/rig_r3_C_edmcgs40k_evcorr}{psnr}{26.85}{}{1}
\resultdef{base_rig/rig_r3_C_edmcgs40k_evcorr}{ssim}{0.911}{}{1}
\resultdef{base_rig/rig_r3_C_edmcgs40k_evcorr}{train_minutes}{32}{}{1}
\resultdef{base_rig/rig_r3_P5_ed3dgs30k_evcorr}{iter_ms_p50}{67}{}{1}
\resultdef{base_rig/rig_r3_P5_ed3dgs30k_evcorr}{iter_ms_p95}{124}{}{1}
\resultdef{base_rig/rig_r3_P5_ed3dgs30k_evcorr}{lpips}{0.070}{}{1}
\resultdef{base_rig/rig_r3_P5_ed3dgs30k_evcorr}{mask_lpips}{0.169}{}{1}
\resultdef{base_rig/rig_r3_P5_ed3dgs30k_evcorr}{mask_psnr}{21.80}{}{1}
\resultdef{base_rig/rig_r3_P5_ed3dgs30k_evcorr}{mask_ssim}{0.738}{}{1}
\resultdef{base_rig/rig_r3_P5_ed3dgs30k_evcorr}{mid_lpips}{0.070}{}{1}
\resultdef{base_rig/rig_r3_P5_ed3dgs30k_evcorr}{mid_mask_lpips}{0.169}{}{1}
\resultdef{base_rig/rig_r3_P5_ed3dgs30k_evcorr}{mid_mask_psnr}{21.72}{}{1}
\resultdef{base_rig/rig_r3_P5_ed3dgs30k_evcorr}{mid_mask_ssim}{0.737}{}{1}
\resultdef{base_rig/rig_r3_P5_ed3dgs30k_evcorr}{mid_psnr}{29.64}{}{1}
\resultdef{base_rig/rig_r3_P5_ed3dgs30k_evcorr}{mid_ssim}{0.936}{}{1}
\resultdef{base_rig/rig_r3_P5_ed3dgs30k_evcorr}{n_dynamic}{25551}{}{1}
\resultdef{base_rig/rig_r3_P5_ed3dgs30k_evcorr}{n_static}{249455}{}{1}
\resultdef{base_rig/rig_r3_P5_ed3dgs30k_evcorr}{psnr}{29.72}{}{1}
\resultdef{base_rig/rig_r3_P5_ed3dgs30k_evcorr}{ssim}{0.936}{}{1}
\resultdef{base_rig/rig_r3_P5_ed3dgs30k_evcorr}{train_minutes}{48}{}{1}
\resultdef{base_rig/rig_r4_C_4dgs14k}{lpips}{0.120}{}{1}
\resultdef{base_rig/rig_r4_C_4dgs14k}{mask_lpips}{0.229}{}{1}
\resultdef{base_rig/rig_r4_C_4dgs14k}{mask_psnr}{16.68}{}{1}
\resultdef{base_rig/rig_r4_C_4dgs14k}{mask_ssim}{0.590}{}{1}
\resultdef{base_rig/rig_r4_C_4dgs14k}{mid_lpips}{0.119}{}{1}
\resultdef{base_rig/rig_r4_C_4dgs14k}{mid_mask_lpips}{0.242}{}{1}
\resultdef{base_rig/rig_r4_C_4dgs14k}{mid_mask_psnr}{15.93}{}{1}
\resultdef{base_rig/rig_r4_C_4dgs14k}{mid_mask_ssim}{0.573}{}{1}
\resultdef{base_rig/rig_r4_C_4dgs14k}{mid_psnr}{23.79}{}{1}
\resultdef{base_rig/rig_r4_C_4dgs14k}{mid_ssim}{0.895}{}{1}
\resultdef{base_rig/rig_r4_C_4dgs14k}{psnr}{24.29}{}{1}
\resultdef{base_rig/rig_r4_C_4dgs14k}{ssim}{0.893}{}{1}
\resultdef{base_rig/rig_r4_C_4dgs14k}{train_minutes}{38}{}{1}
\resultdef{base_rig/rig_r4_C_def3dgs20k}{lpips}{0.075}{}{1}
\resultdef{base_rig/rig_r4_C_def3dgs20k}{mask_lpips}{0.190}{}{1}
\resultdef{base_rig/rig_r4_C_def3dgs20k}{mask_psnr}{17.06}{}{1}
\resultdef{base_rig/rig_r4_C_def3dgs20k}{mask_ssim}{0.628}{}{1}
\resultdef{base_rig/rig_r4_C_def3dgs20k}{mid_lpips}{0.082}{}{1}
\resultdef{base_rig/rig_r4_C_def3dgs20k}{mid_mask_lpips}{0.216}{}{1}
\resultdef{base_rig/rig_r4_C_def3dgs20k}{mid_mask_psnr}{16.30}{}{1}
\resultdef{base_rig/rig_r4_C_def3dgs20k}{mid_mask_ssim}{0.602}{}{1}
\resultdef{base_rig/rig_r4_C_def3dgs20k}{mid_psnr}{24.38}{}{1}
\resultdef{base_rig/rig_r4_C_def3dgs20k}{mid_ssim}{0.914}{}{1}
\resultdef{base_rig/rig_r4_C_def3dgs20k}{psnr}{25.19}{}{1}
\resultdef{base_rig/rig_r4_C_def3dgs20k}{ssim}{0.919}{}{1}
\resultdef{base_rig/rig_r4_C_def3dgs20k}{train_minutes}{19}{}{1}
\resultdef{base_rig/rig_r4_C_ed3dgs30k_evcorr}{iter_ms_p50}{93}{}{1}
\resultdef{base_rig/rig_r4_C_ed3dgs30k_evcorr}{iter_ms_p95}{160}{}{1}
\resultdef{base_rig/rig_r4_C_ed3dgs30k_evcorr}{lpips}{0.067}{}{1}
\resultdef{base_rig/rig_r4_C_ed3dgs30k_evcorr}{mask_lpips}{0.169}{}{1}
\resultdef{base_rig/rig_r4_C_ed3dgs30k_evcorr}{mask_psnr}{20.97}{}{1}
\resultdef{base_rig/rig_r4_C_ed3dgs30k_evcorr}{mask_ssim}{0.709}{}{1}
\resultdef{base_rig/rig_r4_C_ed3dgs30k_evcorr}{mid_lpips}{0.069}{}{1}
\resultdef{base_rig/rig_r4_C_ed3dgs30k_evcorr}{mid_mask_lpips}{0.174}{}{1}
\resultdef{base_rig/rig_r4_C_ed3dgs30k_evcorr}{mid_mask_psnr}{20.87}{}{1}
\resultdef{base_rig/rig_r4_C_ed3dgs30k_evcorr}{mid_mask_ssim}{0.706}{}{1}
\resultdef{base_rig/rig_r4_C_ed3dgs30k_evcorr}{mid_psnr}{28.83}{}{1}
\resultdef{base_rig/rig_r4_C_ed3dgs30k_evcorr}{mid_ssim}{0.930}{}{1}
\resultdef{base_rig/rig_r4_C_ed3dgs30k_evcorr}{n_dynamic}{27712}{}{1}
\resultdef{base_rig/rig_r4_C_ed3dgs30k_evcorr}{n_static}{221113}{}{1}
\resultdef{base_rig/rig_r4_C_ed3dgs30k_evcorr}{psnr}{28.97}{}{1}
\resultdef{base_rig/rig_r4_C_ed3dgs30k_evcorr}{ssim}{0.931}{}{1}
\resultdef{base_rig/rig_r4_C_ed3dgs30k_evcorr}{train_minutes}{67}{}{1}
\resultdef{base_rig/rig_r4_P5_ed3dgs30k_evcorr}{iter_ms_p50}{30}{}{1}
\resultdef{base_rig/rig_r4_P5_ed3dgs30k_evcorr}{iter_ms_p95}{64}{}{1}
\resultdef{base_rig/rig_r4_P5_ed3dgs30k_evcorr}{lpips}{0.066}{}{1}
\resultdef{base_rig/rig_r4_P5_ed3dgs30k_evcorr}{mask_lpips}{0.159}{}{1}
\resultdef{base_rig/rig_r4_P5_ed3dgs30k_evcorr}{mask_psnr}{21.85}{}{1}
\resultdef{base_rig/rig_r4_P5_ed3dgs30k_evcorr}{mask_ssim}{0.741}{}{1}
\resultdef{base_rig/rig_r4_P5_ed3dgs30k_evcorr}{mid_lpips}{0.066}{}{1}
\resultdef{base_rig/rig_r4_P5_ed3dgs30k_evcorr}{mid_mask_lpips}{0.159}{}{1}
\resultdef{base_rig/rig_r4_P5_ed3dgs30k_evcorr}{mid_mask_psnr}{21.85}{}{1}
\resultdef{base_rig/rig_r4_P5_ed3dgs30k_evcorr}{mid_mask_ssim}{0.741}{}{1}
\resultdef{base_rig/rig_r4_P5_ed3dgs30k_evcorr}{mid_psnr}{29.84}{}{1}
\resultdef{base_rig/rig_r4_P5_ed3dgs30k_evcorr}{mid_ssim}{0.937}{}{1}
\resultdef{base_rig/rig_r4_P5_ed3dgs30k_evcorr}{n_dynamic}{22853}{}{1}
\resultdef{base_rig/rig_r4_P5_ed3dgs30k_evcorr}{n_static}{250747}{}{1}
\resultdef{base_rig/rig_r4_P5_ed3dgs30k_evcorr}{psnr}{29.84}{}{1}
\resultdef{base_rig/rig_r4_P5_ed3dgs30k_evcorr}{ssim}{0.937}{}{1}
\resultdef{base_rig/rig_r4_P5_ed3dgs30k_evcorr}{train_minutes}{17}{}{1}
\resultdef{base_rig/rig_roll_C_4dgs14k}{lpips}{0.109}{}{1}
\resultdef{base_rig/rig_roll_C_4dgs14k}{mask_lpips}{0.138}{}{1}
\resultdef{base_rig/rig_roll_C_4dgs14k}{mask_psnr}{18.82}{}{1}
\resultdef{base_rig/rig_roll_C_4dgs14k}{mask_ssim}{0.660}{}{1}
\resultdef{base_rig/rig_roll_C_4dgs14k}{mid_lpips}{0.106}{}{1}
\resultdef{base_rig/rig_roll_C_4dgs14k}{mid_mask_lpips}{0.134}{}{1}
\resultdef{base_rig/rig_roll_C_4dgs14k}{mid_mask_psnr}{18.72}{}{1}
\resultdef{base_rig/rig_roll_C_4dgs14k}{mid_mask_ssim}{0.663}{}{1}
\resultdef{base_rig/rig_roll_C_4dgs14k}{mid_psnr}{24.78}{}{1}
\resultdef{base_rig/rig_roll_C_4dgs14k}{mid_ssim}{0.883}{}{1}
\resultdef{base_rig/rig_roll_C_4dgs14k}{psnr}{24.81}{}{1}
\resultdef{base_rig/rig_roll_C_4dgs14k}{ssim}{0.880}{}{1}
\resultdef{base_rig/rig_roll_C_4dgs14k}{train_minutes}{50}{}{1}
\resultdef{base_rig/rig_roll_C_def3dgs20k}{lpips}{0.059}{}{1}
\resultdef{base_rig/rig_roll_C_def3dgs20k}{mask_lpips}{0.082}{}{1}
\resultdef{base_rig/rig_roll_C_def3dgs20k}{mask_psnr}{22.21}{}{1}
\resultdef{base_rig/rig_roll_C_def3dgs20k}{mask_ssim}{0.747}{}{1}
\resultdef{base_rig/rig_roll_C_def3dgs20k}{mid_lpips}{0.063}{}{1}
\resultdef{base_rig/rig_roll_C_def3dgs20k}{mid_mask_lpips}{0.090}{}{1}
\resultdef{base_rig/rig_roll_C_def3dgs20k}{mid_mask_psnr}{21.20}{}{1}
\resultdef{base_rig/rig_roll_C_def3dgs20k}{mid_mask_ssim}{0.727}{}{1}
\resultdef{base_rig/rig_roll_C_def3dgs20k}{mid_psnr}{27.25}{}{1}
\resultdef{base_rig/rig_roll_C_def3dgs20k}{mid_ssim}{0.912}{}{1}
\resultdef{base_rig/rig_roll_C_def3dgs20k}{psnr}{28.18}{}{1}
\resultdef{base_rig/rig_roll_C_def3dgs20k}{ssim}{0.916}{}{1}
\resultdef{base_rig/rig_roll_C_def3dgs20k}{train_minutes}{25}{}{1}
\resultdef{base_rig/rig_roll_C_edmcgs40k_evcorr}{iter_ms_p50}{20}{}{1}
\resultdef{base_rig/rig_roll_C_edmcgs40k_evcorr}{iter_ms_p95}{74}{}{1}
\resultdef{base_rig/rig_roll_C_edmcgs40k_evcorr}{lpips}{0.130}{}{1}
\resultdef{base_rig/rig_roll_C_edmcgs40k_evcorr}{mask_lpips}{0.175}{}{1}
\resultdef{base_rig/rig_roll_C_edmcgs40k_evcorr}{mask_psnr}{23.03}{}{1}
\resultdef{base_rig/rig_roll_C_edmcgs40k_evcorr}{mask_ssim}{0.751}{}{1}
\resultdef{base_rig/rig_roll_C_edmcgs40k_evcorr}{mid_lpips}{0.130}{}{1}
\resultdef{base_rig/rig_roll_C_edmcgs40k_evcorr}{mid_mask_lpips}{0.175}{}{1}
\resultdef{base_rig/rig_roll_C_edmcgs40k_evcorr}{mid_mask_psnr}{22.98}{}{1}
\resultdef{base_rig/rig_roll_C_edmcgs40k_evcorr}{mid_mask_ssim}{0.748}{}{1}
\resultdef{base_rig/rig_roll_C_edmcgs40k_evcorr}{mid_psnr}{28.78}{}{1}
\resultdef{base_rig/rig_roll_C_edmcgs40k_evcorr}{mid_ssim}{0.904}{}{1}
\resultdef{base_rig/rig_roll_C_edmcgs40k_evcorr}{n_dynamic}{34905}{}{1}
\resultdef{base_rig/rig_roll_C_edmcgs40k_evcorr}{n_static}{0}{}{1}
\resultdef{base_rig/rig_roll_C_edmcgs40k_evcorr}{psnr}{28.79}{}{1}
\resultdef{base_rig/rig_roll_C_edmcgs40k_evcorr}{ssim}{0.904}{}{1}
\resultdef{base_rig/rig_roll_C_edmcgs40k_evcorr}{train_minutes}{22}{}{1}
\resultdef{base_rig/rig_roll_P5_4dgs14k}{lpips}{0.097}{}{1}
\resultdef{base_rig/rig_roll_P5_4dgs14k}{mask_lpips}{0.119}{}{1}
\resultdef{base_rig/rig_roll_P5_4dgs14k}{mask_psnr}{21.93}{}{1}
\resultdef{base_rig/rig_roll_P5_4dgs14k}{mask_ssim}{0.729}{}{1}
\resultdef{base_rig/rig_roll_P5_4dgs14k}{mid_lpips}{0.096}{}{1}
\resultdef{base_rig/rig_roll_P5_4dgs14k}{mid_mask_lpips}{0.117}{}{1}
\resultdef{base_rig/rig_roll_P5_4dgs14k}{mid_mask_psnr}{22.08}{}{1}
\resultdef{base_rig/rig_roll_P5_4dgs14k}{mid_mask_ssim}{0.731}{}{1}
\resultdef{base_rig/rig_roll_P5_4dgs14k}{mid_psnr}{27.94}{}{1}
\resultdef{base_rig/rig_roll_P5_4dgs14k}{mid_ssim}{0.901}{}{1}
\resultdef{base_rig/rig_roll_P5_4dgs14k}{psnr}{27.78}{}{1}
\resultdef{base_rig/rig_roll_P5_4dgs14k}{ssim}{0.900}{}{1}
\resultdef{base_rig/rig_roll_P5_4dgs14k}{train_minutes}{34}{}{1}
\resultdef{base_rig/rig_roll_P5_def3dgs20k}{lpips}{0.063}{}{1}
\resultdef{base_rig/rig_roll_P5_def3dgs20k}{mask_lpips}{0.090}{}{1}
\resultdef{base_rig/rig_roll_P5_def3dgs20k}{mask_psnr}{24.75}{}{1}
\resultdef{base_rig/rig_roll_P5_def3dgs20k}{mask_ssim}{0.800}{}{1}
\resultdef{base_rig/rig_roll_P5_def3dgs20k}{mid_lpips}{0.063}{}{1}
\resultdef{base_rig/rig_roll_P5_def3dgs20k}{mid_mask_lpips}{0.090}{}{1}
\resultdef{base_rig/rig_roll_P5_def3dgs20k}{mid_mask_psnr}{24.80}{}{1}
\resultdef{base_rig/rig_roll_P5_def3dgs20k}{mid_mask_ssim}{0.801}{}{1}
\resultdef{base_rig/rig_roll_P5_def3dgs20k}{mid_psnr}{30.64}{}{1}
\resultdef{base_rig/rig_roll_P5_def3dgs20k}{mid_ssim}{0.931}{}{1}
\resultdef{base_rig/rig_roll_P5_def3dgs20k}{psnr}{30.58}{}{1}
\resultdef{base_rig/rig_roll_P5_def3dgs20k}{ssim}{0.930}{}{1}
\resultdef{base_rig/rig_roll_P5_def3dgs20k}{train_minutes}{16}{}{1}
\resultdef{base_rig/rig_roll_P5_edmcgs40k_evcorr}{iter_ms_p50}{27}{}{1}
\resultdef{base_rig/rig_roll_P5_edmcgs40k_evcorr}{iter_ms_p95}{85}{}{1}
\resultdef{base_rig/rig_roll_P5_edmcgs40k_evcorr}{lpips}{0.119}{}{1}
\resultdef{base_rig/rig_roll_P5_edmcgs40k_evcorr}{mask_lpips}{0.147}{}{1}
\resultdef{base_rig/rig_roll_P5_edmcgs40k_evcorr}{mask_psnr}{24.80}{}{1}
\resultdef{base_rig/rig_roll_P5_edmcgs40k_evcorr}{mask_ssim}{0.779}{}{1}
\resultdef{base_rig/rig_roll_P5_edmcgs40k_evcorr}{mid_lpips}{0.119}{}{1}
\resultdef{base_rig/rig_roll_P5_edmcgs40k_evcorr}{mid_mask_lpips}{0.147}{}{1}
\resultdef{base_rig/rig_roll_P5_edmcgs40k_evcorr}{mid_mask_psnr}{24.88}{}{1}
\resultdef{base_rig/rig_roll_P5_edmcgs40k_evcorr}{mid_mask_ssim}{0.780}{}{1}
\resultdef{base_rig/rig_roll_P5_edmcgs40k_evcorr}{mid_psnr}{30.44}{}{1}
\resultdef{base_rig/rig_roll_P5_edmcgs40k_evcorr}{mid_ssim}{0.910}{}{1}
\resultdef{base_rig/rig_roll_P5_edmcgs40k_evcorr}{n_dynamic}{36397}{}{1}
\resultdef{base_rig/rig_roll_P5_edmcgs40k_evcorr}{n_static}{0}{}{1}
\resultdef{base_rig/rig_roll_P5_edmcgs40k_evcorr}{psnr}{30.36}{}{1}
\resultdef{base_rig/rig_roll_P5_edmcgs40k_evcorr}{ssim}{0.910}{}{1}
\resultdef{base_rig/rig_roll_P5_edmcgs40k_evcorr}{train_minutes}{29}{}{1}
\resultdef{base_rig/rig_w16_C_4dgs14k}{lpips}{0.094}{}{1}
\resultdef{base_rig/rig_w16_C_4dgs14k}{mask_lpips}{0.095}{}{1}
\resultdef{base_rig/rig_w16_C_4dgs14k}{mask_psnr}{24.81}{}{1}
\resultdef{base_rig/rig_w16_C_4dgs14k}{mask_ssim}{0.738}{}{1}
\resultdef{base_rig/rig_w16_C_4dgs14k}{mid_lpips}{0.094}{}{1}
\resultdef{base_rig/rig_w16_C_4dgs14k}{mid_mask_lpips}{0.097}{}{1}
\resultdef{base_rig/rig_w16_C_4dgs14k}{mid_mask_psnr}{24.07}{}{1}
\resultdef{base_rig/rig_w16_C_4dgs14k}{mid_mask_ssim}{0.717}{}{1}
\resultdef{base_rig/rig_w16_C_4dgs14k}{mid_psnr}{31.60}{}{1}
\resultdef{base_rig/rig_w16_C_4dgs14k}{mid_ssim}{0.912}{}{1}
\resultdef{base_rig/rig_w16_C_4dgs14k}{psnr}{32.09}{}{1}
\resultdef{base_rig/rig_w16_C_4dgs14k}{ssim}{0.914}{}{1}
\resultdef{base_rig/rig_w16_C_4dgs14k}{train_minutes}{23}{}{1}
\resultdef{base_rig/rig_w16_C_def3dgs20k}{lpips}{0.064}{}{1}
\resultdef{base_rig/rig_w16_C_def3dgs20k}{mask_lpips}{0.054}{}{1}
\resultdef{base_rig/rig_w16_C_def3dgs20k}{mask_psnr}{29.95}{}{1}
\resultdef{base_rig/rig_w16_C_def3dgs20k}{mask_ssim}{0.856}{}{1}
\resultdef{base_rig/rig_w16_C_def3dgs20k}{mid_lpips}{0.064}{}{1}
\resultdef{base_rig/rig_w16_C_def3dgs20k}{mid_mask_lpips}{0.054}{}{1}
\resultdef{base_rig/rig_w16_C_def3dgs20k}{mid_mask_psnr}{29.67}{}{1}
\resultdef{base_rig/rig_w16_C_def3dgs20k}{mid_mask_ssim}{0.852}{}{1}
\resultdef{base_rig/rig_w16_C_def3dgs20k}{mid_psnr}{35.94}{}{1}
\resultdef{base_rig/rig_w16_C_def3dgs20k}{mid_ssim}{0.946}{}{1}
\resultdef{base_rig/rig_w16_C_def3dgs20k}{psnr}{36.03}{}{1}
\resultdef{base_rig/rig_w16_C_def3dgs20k}{ssim}{0.946}{}{1}
\resultdef{base_rig/rig_w16_C_def3dgs20k}{train_minutes}{11}{}{1}
\resultdef{base_rig/rig_w16_C_ed3dgs30k_evcorr}{iter_ms_p50}{106}{}{1}
\resultdef{base_rig/rig_w16_C_ed3dgs30k_evcorr}{iter_ms_p95}{167}{}{1}
\resultdef{base_rig/rig_w16_C_ed3dgs30k_evcorr}{lpips}{0.093}{}{1}
\resultdef{base_rig/rig_w16_C_ed3dgs30k_evcorr}{mask_lpips}{0.125}{}{1}
\resultdef{base_rig/rig_w16_C_ed3dgs30k_evcorr}{mask_psnr}{25.41}{}{1}
\resultdef{base_rig/rig_w16_C_ed3dgs30k_evcorr}{mask_ssim}{0.785}{}{1}
\resultdef{base_rig/rig_w16_C_ed3dgs30k_evcorr}{mid_lpips}{0.093}{}{1}
\resultdef{base_rig/rig_w16_C_ed3dgs30k_evcorr}{mid_mask_lpips}{0.125}{}{1}
\resultdef{base_rig/rig_w16_C_ed3dgs30k_evcorr}{mid_mask_psnr}{25.30}{}{1}
\resultdef{base_rig/rig_w16_C_ed3dgs30k_evcorr}{mid_mask_ssim}{0.783}{}{1}
\resultdef{base_rig/rig_w16_C_ed3dgs30k_evcorr}{mid_psnr}{32.78}{}{1}
\resultdef{base_rig/rig_w16_C_ed3dgs30k_evcorr}{mid_ssim}{0.933}{}{1}
\resultdef{base_rig/rig_w16_C_ed3dgs30k_evcorr}{n_dynamic}{20918}{}{1}
\resultdef{base_rig/rig_w16_C_ed3dgs30k_evcorr}{n_static}{273075}{}{1}
\resultdef{base_rig/rig_w16_C_ed3dgs30k_evcorr}{psnr}{32.80}{}{1}
\resultdef{base_rig/rig_w16_C_ed3dgs30k_evcorr}{ssim}{0.933}{}{1}
\resultdef{base_rig/rig_w16_C_ed3dgs30k_evcorr}{train_minutes}{70}{}{1}
\resultdef{base_rig/rig_w16_C_edmcgs40k_evcorr}{iter_ms_p50}{34}{}{1}
\resultdef{base_rig/rig_w16_C_edmcgs40k_evcorr}{iter_ms_p95}{129}{}{1}
\resultdef{base_rig/rig_w16_C_edmcgs40k_evcorr}{lpips}{0.106}{}{1}
\resultdef{base_rig/rig_w16_C_edmcgs40k_evcorr}{mask_lpips}{0.110}{}{1}
\resultdef{base_rig/rig_w16_C_edmcgs40k_evcorr}{mask_psnr}{28.61}{}{1}
\resultdef{base_rig/rig_w16_C_edmcgs40k_evcorr}{mask_ssim}{0.836}{}{1}
\resultdef{base_rig/rig_w16_C_edmcgs40k_evcorr}{mid_lpips}{0.106}{}{1}
\resultdef{base_rig/rig_w16_C_edmcgs40k_evcorr}{mid_mask_lpips}{0.111}{}{1}
\resultdef{base_rig/rig_w16_C_edmcgs40k_evcorr}{mid_mask_psnr}{28.40}{}{1}
\resultdef{base_rig/rig_w16_C_edmcgs40k_evcorr}{mid_mask_ssim}{0.832}{}{1}
\resultdef{base_rig/rig_w16_C_edmcgs40k_evcorr}{mid_psnr}{35.00}{}{1}
\resultdef{base_rig/rig_w16_C_edmcgs40k_evcorr}{mid_ssim}{0.936}{}{1}
\resultdef{base_rig/rig_w16_C_edmcgs40k_evcorr}{n_dynamic}{15162}{}{1}
\resultdef{base_rig/rig_w16_C_edmcgs40k_evcorr}{n_static}{0}{}{1}
\resultdef{base_rig/rig_w16_C_edmcgs40k_evcorr}{psnr}{35.08}{}{1}
\resultdef{base_rig/rig_w16_C_edmcgs40k_evcorr}{ssim}{0.936}{}{1}
\resultdef{base_rig/rig_w16_C_edmcgs40k_evcorr}{train_minutes}{38}{}{1}
\resultdef{base_rig/rig_w61_C_4dgs14k}{lpips}{0.118}{}{1}
\resultdef{base_rig/rig_w61_C_4dgs14k}{mask_lpips}{0.129}{}{1}
\resultdef{base_rig/rig_w61_C_4dgs14k}{mask_psnr}{29.86}{}{1}
\resultdef{base_rig/rig_w61_C_4dgs14k}{mask_ssim}{0.850}{}{1}
\resultdef{base_rig/rig_w61_C_4dgs14k}{mid_lpips}{0.119}{}{1}
\resultdef{base_rig/rig_w61_C_4dgs14k}{mid_mask_lpips}{0.131}{}{1}
\resultdef{base_rig/rig_w61_C_4dgs14k}{mid_mask_psnr}{29.49}{}{1}
\resultdef{base_rig/rig_w61_C_4dgs14k}{mid_mask_ssim}{0.844}{}{1}
\resultdef{base_rig/rig_w61_C_4dgs14k}{mid_psnr}{31.33}{}{1}
\resultdef{base_rig/rig_w61_C_4dgs14k}{mid_ssim}{0.895}{}{1}
\resultdef{base_rig/rig_w61_C_4dgs14k}{psnr}{32.09}{}{1}
\resultdef{base_rig/rig_w61_C_4dgs14k}{ssim}{0.902}{}{1}
\resultdef{base_rig/rig_w61_C_4dgs14k}{train_minutes}{11}{}{1}
\resultdef{base_rig/rig_w61_C_def3dgs20k}{lpips}{0.071}{}{1}
\resultdef{base_rig/rig_w61_C_def3dgs20k}{mask_lpips}{0.074}{}{1}
\resultdef{base_rig/rig_w61_C_def3dgs20k}{mask_psnr}{33.17}{}{1}
\resultdef{base_rig/rig_w61_C_def3dgs20k}{mask_ssim}{0.902}{}{1}
\resultdef{base_rig/rig_w61_C_def3dgs20k}{mid_lpips}{0.072}{}{1}
\resultdef{base_rig/rig_w61_C_def3dgs20k}{mid_mask_lpips}{0.075}{}{1}
\resultdef{base_rig/rig_w61_C_def3dgs20k}{mid_mask_psnr}{33.11}{}{1}
\resultdef{base_rig/rig_w61_C_def3dgs20k}{mid_mask_ssim}{0.899}{}{1}
\resultdef{base_rig/rig_w61_C_def3dgs20k}{mid_psnr}{36.52}{}{1}
\resultdef{base_rig/rig_w61_C_def3dgs20k}{mid_ssim}{0.937}{}{1}
\resultdef{base_rig/rig_w61_C_def3dgs20k}{psnr}{36.64}{}{1}
\resultdef{base_rig/rig_w61_C_def3dgs20k}{ssim}{0.938}{}{1}
\resultdef{base_rig/rig_w61_C_def3dgs20k}{train_minutes}{9}{}{1}
\resultdef{base_rig/rig_w61_C_ed3dgs30k_evcorr}{iter_ms_p50}{55}{}{1}
\resultdef{base_rig/rig_w61_C_ed3dgs30k_evcorr}{iter_ms_p95}{78}{}{1}
\resultdef{base_rig/rig_w61_C_ed3dgs30k_evcorr}{lpips}{0.131}{}{1}
\resultdef{base_rig/rig_w61_C_ed3dgs30k_evcorr}{mask_lpips}{0.158}{}{1}
\resultdef{base_rig/rig_w61_C_ed3dgs30k_evcorr}{mask_psnr}{26.38}{}{1}
\resultdef{base_rig/rig_w61_C_ed3dgs30k_evcorr}{mask_ssim}{0.788}{}{1}
\resultdef{base_rig/rig_w61_C_ed3dgs30k_evcorr}{mid_lpips}{0.131}{}{1}
\resultdef{base_rig/rig_w61_C_ed3dgs30k_evcorr}{mid_mask_lpips}{0.157}{}{1}
\resultdef{base_rig/rig_w61_C_ed3dgs30k_evcorr}{mid_mask_psnr}{26.48}{}{1}
\resultdef{base_rig/rig_w61_C_ed3dgs30k_evcorr}{mid_mask_ssim}{0.788}{}{1}
\resultdef{base_rig/rig_w61_C_ed3dgs30k_evcorr}{mid_psnr}{27.13}{}{1}
\resultdef{base_rig/rig_w61_C_ed3dgs30k_evcorr}{mid_ssim}{0.833}{}{1}
\resultdef{base_rig/rig_w61_C_ed3dgs30k_evcorr}{n_dynamic}{6584}{}{1}
\resultdef{base_rig/rig_w61_C_ed3dgs30k_evcorr}{n_static}{88213}{}{1}
\resultdef{base_rig/rig_w61_C_ed3dgs30k_evcorr}{psnr}{27.10}{}{1}
\resultdef{base_rig/rig_w61_C_ed3dgs30k_evcorr}{ssim}{0.833}{}{1}
\resultdef{base_rig/rig_w61_C_ed3dgs30k_evcorr}{train_minutes}{32}{}{1}
\resultdef{base_rig/rig_w61_C_edmcgs40k_evcorr}{iter_ms_p50}{28}{}{1}
\resultdef{base_rig/rig_w61_C_edmcgs40k_evcorr}{iter_ms_p95}{82}{}{1}
\resultdef{base_rig/rig_w61_C_edmcgs40k_evcorr}{lpips}{0.148}{}{1}
\resultdef{base_rig/rig_w61_C_edmcgs40k_evcorr}{mask_lpips}{0.162}{}{1}
\resultdef{base_rig/rig_w61_C_edmcgs40k_evcorr}{mask_psnr}{31.93}{}{1}
\resultdef{base_rig/rig_w61_C_edmcgs40k_evcorr}{mask_ssim}{0.888}{}{1}
\resultdef{base_rig/rig_w61_C_edmcgs40k_evcorr}{mid_lpips}{0.149}{}{1}
\resultdef{base_rig/rig_w61_C_edmcgs40k_evcorr}{mid_mask_lpips}{0.164}{}{1}
\resultdef{base_rig/rig_w61_C_edmcgs40k_evcorr}{mid_mask_psnr}{31.82}{}{1}
\resultdef{base_rig/rig_w61_C_edmcgs40k_evcorr}{mid_mask_ssim}{0.886}{}{1}
\resultdef{base_rig/rig_w61_C_edmcgs40k_evcorr}{mid_psnr}{34.92}{}{1}
\resultdef{base_rig/rig_w61_C_edmcgs40k_evcorr}{mid_ssim}{0.925}{}{1}
\resultdef{base_rig/rig_w61_C_edmcgs40k_evcorr}{n_dynamic}{2640}{}{1}
\resultdef{base_rig/rig_w61_C_edmcgs40k_evcorr}{n_static}{0}{}{1}
\resultdef{base_rig/rig_w61_C_edmcgs40k_evcorr}{psnr}{35.00}{}{1}
\resultdef{base_rig/rig_w61_C_edmcgs40k_evcorr}{ssim}{0.926}{}{1}
\resultdef{base_rig/rig_w61_C_edmcgs40k_evcorr}{train_minutes}{28}{}{1}
\resultdef{base_rig/rig_windplant_C_4dgs14k}{lpips}{0.072}{}{1}
\resultdef{base_rig/rig_windplant_C_4dgs14k}{mask_lpips}{0.093}{}{1}
\resultdef{base_rig/rig_windplant_C_4dgs14k}{mask_psnr}{22.22}{}{1}
\resultdef{base_rig/rig_windplant_C_4dgs14k}{mask_ssim}{0.718}{}{1}
\resultdef{base_rig/rig_windplant_C_4dgs14k}{mid_lpips}{0.072}{}{1}
\resultdef{base_rig/rig_windplant_C_4dgs14k}{mid_mask_lpips}{0.094}{}{1}
\resultdef{base_rig/rig_windplant_C_4dgs14k}{mid_mask_psnr}{22.10}{}{1}
\resultdef{base_rig/rig_windplant_C_4dgs14k}{mid_mask_ssim}{0.712}{}{1}
\resultdef{base_rig/rig_windplant_C_4dgs14k}{mid_psnr}{30.91}{}{1}
\resultdef{base_rig/rig_windplant_C_4dgs14k}{mid_ssim}{0.925}{}{1}
\resultdef{base_rig/rig_windplant_C_4dgs14k}{psnr}{31.05}{}{1}
\resultdef{base_rig/rig_windplant_C_4dgs14k}{ssim}{0.926}{}{1}
\resultdef{base_rig/rig_windplant_C_4dgs14k}{train_minutes}{32}{}{1}
\resultdef{base_rig/rig_windplant_C_def3dgs20k}{lpips}{0.034}{}{1}
\resultdef{base_rig/rig_windplant_C_def3dgs20k}{mask_lpips}{0.070}{}{1}
\resultdef{base_rig/rig_windplant_C_def3dgs20k}{mask_psnr}{22.72}{}{1}
\resultdef{base_rig/rig_windplant_C_def3dgs20k}{mask_ssim}{0.742}{}{1}
\resultdef{base_rig/rig_windplant_C_def3dgs20k}{mid_lpips}{0.033}{}{1}
\resultdef{base_rig/rig_windplant_C_def3dgs20k}{mid_mask_lpips}{0.068}{}{1}
\resultdef{base_rig/rig_windplant_C_def3dgs20k}{mid_mask_psnr}{22.89}{}{1}
\resultdef{base_rig/rig_windplant_C_def3dgs20k}{mid_mask_ssim}{0.739}{}{1}
\resultdef{base_rig/rig_windplant_C_def3dgs20k}{mid_psnr}{32.02}{}{1}
\resultdef{base_rig/rig_windplant_C_def3dgs20k}{mid_ssim}{0.946}{}{1}
\resultdef{base_rig/rig_windplant_C_def3dgs20k}{psnr}{31.94}{}{1}
\resultdef{base_rig/rig_windplant_C_def3dgs20k}{ssim}{0.947}{}{1}
\resultdef{base_rig/rig_windplant_C_def3dgs20k}{train_minutes}{23}{}{1}
\resultdef{baselines/bird_A_ed3dgs30k}{iter_ms_p50}{58}{6}{3}
\resultdef{baselines/bird_A_ed3dgs30k}{iter_ms_p95}{83}{4}{3}
\resultdef{baselines/bird_A_ed3dgs30k}{lpips}{0.074}{0.005}{3}
\resultdef{baselines/bird_A_ed3dgs30k}{mask_lpips}{0.196}{0.017}{3}
\resultdef{baselines/bird_A_ed3dgs30k}{mask_psnr}{26.38}{1.19}{3}
\resultdef{baselines/bird_A_ed3dgs30k}{mask_ssim}{0.780}{0.012}{3}
\resultdef{baselines/bird_A_ed3dgs30k}{mid_lpips}{0.073}{0.005}{3}
\resultdef{baselines/bird_A_ed3dgs30k}{mid_mask_lpips}{0.191}{0.017}{3}
\resultdef{baselines/bird_A_ed3dgs30k}{mid_mask_psnr}{26.60}{1.22}{3}
\resultdef{baselines/bird_A_ed3dgs30k}{mid_mask_ssim}{0.782}{0.012}{3}
\resultdef{baselines/bird_A_ed3dgs30k}{mid_psnr}{33.63}{0.76}{3}
\resultdef{baselines/bird_A_ed3dgs30k}{mid_ssim}{0.908}{0.002}{3}
\resultdef{baselines/bird_A_ed3dgs30k}{n_dynamic}{6212}{6252}{3}
\resultdef{baselines/bird_A_ed3dgs30k}{n_static}{116324}{9138}{3}
\resultdef{baselines/bird_A_ed3dgs30k}{psnr}{33.43}{0.78}{3}
\resultdef{baselines/bird_A_ed3dgs30k}{ssim}{0.908}{0.002}{3}
\resultdef{baselines/bird_A_ed3dgs30k}{train_minutes}{30}{1}{3}
\resultdef{baselines/bird_B_ed3dgs30k}{iter_ms_p50}{75}{5}{3}
\resultdef{baselines/bird_B_ed3dgs30k}{iter_ms_p95}{102}{12}{3}
\resultdef{baselines/bird_B_ed3dgs30k}{lpips}{0.068}{0.010}{3}
\resultdef{baselines/bird_B_ed3dgs30k}{mask_lpips}{0.166}{0.028}{3}
\resultdef{baselines/bird_B_ed3dgs30k}{mask_psnr}{26.62}{1.41}{3}
\resultdef{baselines/bird_B_ed3dgs30k}{mask_ssim}{0.773}{0.013}{3}
\resultdef{baselines/bird_B_ed3dgs30k}{mid_lpips}{0.070}{0.010}{3}
\resultdef{baselines/bird_B_ed3dgs30k}{mid_mask_lpips}{0.175}{0.028}{3}
\resultdef{baselines/bird_B_ed3dgs30k}{mid_mask_psnr}{26.14}{1.28}{3}
\resultdef{baselines/bird_B_ed3dgs30k}{mid_mask_ssim}{0.764}{0.011}{3}
\resultdef{baselines/bird_B_ed3dgs30k}{mid_psnr}{33.20}{0.98}{3}
\resultdef{baselines/bird_B_ed3dgs30k}{mid_ssim}{0.904}{0.002}{3}
\resultdef{baselines/bird_B_ed3dgs30k}{n_dynamic}{13791}{4122}{3}
\resultdef{baselines/bird_B_ed3dgs30k}{n_static}{142169}{24159}{3}
\resultdef{baselines/bird_B_ed3dgs30k}{psnr}{33.49}{1.06}{3}
\resultdef{baselines/bird_B_ed3dgs30k}{ssim}{0.905}{0.002}{3}
\resultdef{baselines/bird_B_ed3dgs30k}{train_minutes}{36}{3}{3}
\resultdef{baselines/bird_B_ed3dgs30k-drop10}{iter_ms_p50}{62}{2}{3}
\resultdef{baselines/bird_B_ed3dgs30k-drop10}{iter_ms_p95}{83}{1}{3}
\resultdef{baselines/bird_B_ed3dgs30k-drop10}{lpips}{0.071}{0.002}{3}
\resultdef{baselines/bird_B_ed3dgs30k-drop10}{mask_lpips}{0.175}{0.007}{3}
\resultdef{baselines/bird_B_ed3dgs30k-drop10}{mask_psnr}{26.52}{0.19}{3}
\resultdef{baselines/bird_B_ed3dgs30k-drop10}{mask_ssim}{0.771}{0.002}{3}
\resultdef{baselines/bird_B_ed3dgs30k-drop10}{mid_lpips}{0.073}{0.002}{3}
\resultdef{baselines/bird_B_ed3dgs30k-drop10}{mid_mask_lpips}{0.185}{0.006}{3}
\resultdef{baselines/bird_B_ed3dgs30k-drop10}{mid_mask_psnr}{25.97}{0.15}{3}
\resultdef{baselines/bird_B_ed3dgs30k-drop10}{mid_mask_ssim}{0.762}{0.001}{3}
\resultdef{baselines/bird_B_ed3dgs30k-drop10}{mid_psnr}{33.05}{0.08}{3}
\resultdef{baselines/bird_B_ed3dgs30k-drop10}{mid_ssim}{0.903}{0.000}{3}
\resultdef{baselines/bird_B_ed3dgs30k-drop10}{n_dynamic}{16061}{1880}{3}
\resultdef{baselines/bird_B_ed3dgs30k-drop10}{n_static}{126401}{15473}{3}
\resultdef{baselines/bird_B_ed3dgs30k-drop10}{psnr}{33.38}{0.13}{3}
\resultdef{baselines/bird_B_ed3dgs30k-drop10}{ssim}{0.904}{0.000}{3}
\resultdef{baselines/bird_B_ed3dgs30k-drop10}{train_minutes}{31}{1}{3}
\resultdef{baselines/bird_B_ed3dgs30k-ecmnoise}{iter_ms_p50}{61}{2}{3}
\resultdef{baselines/bird_B_ed3dgs30k-ecmnoise}{iter_ms_p95}{86}{7}{3}
\resultdef{baselines/bird_B_ed3dgs30k-ecmnoise}{lpips}{0.074}{0.007}{3}
\resultdef{baselines/bird_B_ed3dgs30k-ecmnoise}{mask_lpips}{0.185}{0.020}{3}
\resultdef{baselines/bird_B_ed3dgs30k-ecmnoise}{mask_psnr}{25.73}{0.87}{3}
\resultdef{baselines/bird_B_ed3dgs30k-ecmnoise}{mask_ssim}{0.764}{0.008}{3}
\resultdef{baselines/bird_B_ed3dgs30k-ecmnoise}{mid_lpips}{0.076}{0.006}{3}
\resultdef{baselines/bird_B_ed3dgs30k-ecmnoise}{mid_mask_lpips}{0.194}{0.019}{3}
\resultdef{baselines/bird_B_ed3dgs30k-ecmnoise}{mid_mask_psnr}{25.33}{0.72}{3}
\resultdef{baselines/bird_B_ed3dgs30k-ecmnoise}{mid_mask_ssim}{0.757}{0.005}{3}
\resultdef{baselines/bird_B_ed3dgs30k-ecmnoise}{mid_psnr}{32.56}{0.49}{3}
\resultdef{baselines/bird_B_ed3dgs30k-ecmnoise}{mid_ssim}{0.903}{0.001}{3}
\resultdef{baselines/bird_B_ed3dgs30k-ecmnoise}{n_dynamic}{9846}{4429}{3}
\resultdef{baselines/bird_B_ed3dgs30k-ecmnoise}{n_static}{155068}{19525}{3}
\resultdef{baselines/bird_B_ed3dgs30k-ecmnoise}{psnr}{32.81}{0.62}{3}
\resultdef{baselines/bird_B_ed3dgs30k-ecmnoise}{ssim}{0.903}{0.001}{3}
\resultdef{baselines/bird_B_ed3dgs30k-ecmnoise}{train_minutes}{31}{2}{3}
\resultdef{baselines/bird_B_ed3dgs30k-evstart5k}{iter_ms_p50}{72}{10}{3}
\resultdef{baselines/bird_B_ed3dgs30k-evstart5k}{iter_ms_p95}{101}{13}{3}
\resultdef{baselines/bird_B_ed3dgs30k-evstart5k}{lpips}{0.074}{0.016}{3}
\resultdef{baselines/bird_B_ed3dgs30k-evstart5k}{mask_lpips}{0.173}{0.022}{3}
\resultdef{baselines/bird_B_ed3dgs30k-evstart5k}{mask_psnr}{26.52}{0.63}{3}
\resultdef{baselines/bird_B_ed3dgs30k-evstart5k}{mask_ssim}{0.773}{0.004}{3}
\resultdef{baselines/bird_B_ed3dgs30k-evstart5k}{mid_lpips}{0.077}{0.016}{3}
\resultdef{baselines/bird_B_ed3dgs30k-evstart5k}{mid_mask_lpips}{0.182}{0.021}{3}
\resultdef{baselines/bird_B_ed3dgs30k-evstart5k}{mid_mask_psnr}{26.03}{0.56}{3}
\resultdef{baselines/bird_B_ed3dgs30k-evstart5k}{mid_mask_ssim}{0.763}{0.002}{3}
\resultdef{baselines/bird_B_ed3dgs30k-evstart5k}{mid_psnr}{32.74}{0.97}{3}
\resultdef{baselines/bird_B_ed3dgs30k-evstart5k}{mid_ssim}{0.901}{0.005}{3}
\resultdef{baselines/bird_B_ed3dgs30k-evstart5k}{n_dynamic}{13488}{4160}{3}
\resultdef{baselines/bird_B_ed3dgs30k-evstart5k}{n_static}{186144}{58529}{3}
\resultdef{baselines/bird_B_ed3dgs30k-evstart5k}{psnr}{33.05}{1.00}{3}
\resultdef{baselines/bird_B_ed3dgs30k-evstart5k}{ssim}{0.903}{0.005}{3}
\resultdef{baselines/bird_B_ed3dgs30k-evstart5k}{train_minutes}{37}{4}{3}
\resultdef{baselines/bird_B_ed3dgs30k-frozenC}{iter_ms_p50}{72}{2}{3}
\resultdef{baselines/bird_B_ed3dgs30k-frozenC}{iter_ms_p95}{89}{3}{3}
\resultdef{baselines/bird_B_ed3dgs30k-frozenC}{lpips}{0.068}{0.002}{3}
\resultdef{baselines/bird_B_ed3dgs30k-frozenC}{mask_lpips}{0.167}{0.004}{3}
\resultdef{baselines/bird_B_ed3dgs30k-frozenC}{mask_psnr}{26.70}{0.22}{3}
\resultdef{baselines/bird_B_ed3dgs30k-frozenC}{mask_ssim}{0.774}{0.002}{3}
\resultdef{baselines/bird_B_ed3dgs30k-frozenC}{mid_lpips}{0.071}{0.002}{3}
\resultdef{baselines/bird_B_ed3dgs30k-frozenC}{mid_mask_lpips}{0.177}{0.004}{3}
\resultdef{baselines/bird_B_ed3dgs30k-frozenC}{mid_mask_psnr}{26.12}{0.24}{3}
\resultdef{baselines/bird_B_ed3dgs30k-frozenC}{mid_mask_ssim}{0.764}{0.003}{3}
\resultdef{baselines/bird_B_ed3dgs30k-frozenC}{mid_psnr}{33.11}{0.20}{3}
\resultdef{baselines/bird_B_ed3dgs30k-frozenC}{mid_ssim}{0.904}{0.001}{3}
\resultdef{baselines/bird_B_ed3dgs30k-frozenC}{n_dynamic}{15491}{3114}{3}
\resultdef{baselines/bird_B_ed3dgs30k-frozenC}{n_static}{141432}{10555}{3}
\resultdef{baselines/bird_B_ed3dgs30k-frozenC}{psnr}{33.47}{0.22}{3}
\resultdef{baselines/bird_B_ed3dgs30k-frozenC}{ssim}{0.905}{0.001}{3}
\resultdef{baselines/bird_B_ed3dgs30k-frozenC}{train_minutes}{34}{1}{3}
\resultdef{baselines/bird_B_ed3dgs30k-rawev}{iter_ms_p50}{62}{16}{3}
\resultdef{baselines/bird_B_ed3dgs30k-rawev}{iter_ms_p95}{80}{24}{3}
\resultdef{baselines/bird_B_ed3dgs30k-rawev}{lpips}{0.076}{0.001}{3}
\resultdef{baselines/bird_B_ed3dgs30k-rawev}{mask_lpips}{0.172}{0.004}{3}
\resultdef{baselines/bird_B_ed3dgs30k-rawev}{mask_psnr}{26.38}{0.08}{3}
\resultdef{baselines/bird_B_ed3dgs30k-rawev}{mask_ssim}{0.764}{0.001}{3}
\resultdef{baselines/bird_B_ed3dgs30k-rawev}{mid_lpips}{0.078}{0.001}{3}
\resultdef{baselines/bird_B_ed3dgs30k-rawev}{mid_mask_lpips}{0.182}{0.004}{3}
\resultdef{baselines/bird_B_ed3dgs30k-rawev}{mid_mask_psnr}{25.84}{0.10}{3}
\resultdef{baselines/bird_B_ed3dgs30k-rawev}{mid_mask_ssim}{0.753}{0.001}{3}
\resultdef{baselines/bird_B_ed3dgs30k-rawev}{mid_psnr}{32.40}{0.05}{3}
\resultdef{baselines/bird_B_ed3dgs30k-rawev}{mid_ssim}{0.898}{0.000}{3}
\resultdef{baselines/bird_B_ed3dgs30k-rawev}{n_dynamic}{14048}{432}{3}
\resultdef{baselines/bird_B_ed3dgs30k-rawev}{n_static}{146177}{10510}{3}
\resultdef{baselines/bird_B_ed3dgs30k-rawev}{psnr}{32.74}{0.05}{3}
\resultdef{baselines/bird_B_ed3dgs30k-rawev}{ssim}{0.900}{0.000}{3}
\resultdef{baselines/bird_B_ed3dgs30k-rawev}{train_minutes}{30}{7}{3}
\resultdef{baselines/bird_B_ed3dgs50k}{iter_ms_p50}{60}{7}{3}
\resultdef{baselines/bird_B_ed3dgs50k}{iter_ms_p95}{85}{4}{3}
\resultdef{baselines/bird_B_ed3dgs50k}{lpips}{0.071}{0.002}{3}
\resultdef{baselines/bird_B_ed3dgs50k}{mask_lpips}{0.177}{0.005}{3}
\resultdef{baselines/bird_B_ed3dgs50k}{mask_psnr}{25.73}{0.21}{3}
\resultdef{baselines/bird_B_ed3dgs50k}{mask_ssim}{0.764}{0.001}{3}
\resultdef{baselines/bird_B_ed3dgs50k}{mid_lpips}{0.074}{0.002}{3}
\resultdef{baselines/bird_B_ed3dgs50k}{mid_mask_lpips}{0.188}{0.005}{3}
\resultdef{baselines/bird_B_ed3dgs50k}{mid_mask_psnr}{25.29}{0.23}{3}
\resultdef{baselines/bird_B_ed3dgs50k}{mid_mask_ssim}{0.756}{0.001}{3}
\resultdef{baselines/bird_B_ed3dgs50k}{mid_psnr}{32.52}{0.26}{3}
\resultdef{baselines/bird_B_ed3dgs50k}{mid_ssim}{0.902}{0.000}{3}
\resultdef{baselines/bird_B_ed3dgs50k}{n_dynamic}{6167}{8622}{3}
\resultdef{baselines/bird_B_ed3dgs50k}{n_static}{190864}{17891}{3}
\resultdef{baselines/bird_B_ed3dgs50k}{psnr}{32.83}{0.22}{3}
\resultdef{baselines/bird_B_ed3dgs50k}{ssim}{0.903}{0.000}{3}
\resultdef{baselines/bird_B_ed3dgs50k}{train_minutes}{53}{5}{3}
\resultdef{baselines/bird_B_edmcgs40k}{iter_ms_p50}{21}{0}{3}
\resultdef{baselines/bird_B_edmcgs40k}{iter_ms_p95}{42}{0}{3}
\resultdef{baselines/bird_B_edmcgs40k}{lpips}{0.082}{0.001}{3}
\resultdef{baselines/bird_B_edmcgs40k}{mask_lpips}{0.225}{0.002}{3}
\resultdef{baselines/bird_B_edmcgs40k}{mask_psnr}{24.89}{0.12}{3}
\resultdef{baselines/bird_B_edmcgs40k}{mask_ssim}{0.766}{0.001}{3}
\resultdef{baselines/bird_B_edmcgs40k}{mid_lpips}{0.083}{0.001}{3}
\resultdef{baselines/bird_B_edmcgs40k}{mid_mask_lpips}{0.231}{0.002}{3}
\resultdef{baselines/bird_B_edmcgs40k}{mid_mask_psnr}{24.31}{0.10}{3}
\resultdef{baselines/bird_B_edmcgs40k}{mid_mask_ssim}{0.759}{0.002}{3}
\resultdef{baselines/bird_B_edmcgs40k}{mid_psnr}{32.17}{0.09}{3}
\resultdef{baselines/bird_B_edmcgs40k}{mid_ssim}{0.904}{0.000}{3}
\resultdef{baselines/bird_B_edmcgs40k}{n_dynamic}{7965}{576}{3}
\resultdef{baselines/bird_B_edmcgs40k}{n_static}{0}{0}{3}
\resultdef{baselines/bird_B_edmcgs40k}{psnr}{32.63}{0.10}{3}
\resultdef{baselines/bird_B_edmcgs40k}{ssim}{0.906}{0.000}{3}
\resultdef{baselines/bird_B_edmcgs40k}{train_minutes}{16}{0}{3}
\resultdef{baselines/bird_B_edmcgs40k-markov}{iter_ms_p50}{24}{0}{3}
\resultdef{baselines/bird_B_edmcgs40k-markov}{iter_ms_p95}{50}{2}{3}
\resultdef{baselines/bird_B_edmcgs40k-markov}{lpips}{0.083}{0.003}{3}
\resultdef{baselines/bird_B_edmcgs40k-markov}{mask_lpips}{0.227}{0.011}{3}
\resultdef{baselines/bird_B_edmcgs40k-markov}{mask_psnr}{24.81}{0.52}{3}
\resultdef{baselines/bird_B_edmcgs40k-markov}{mask_ssim}{0.765}{0.005}{3}
\resultdef{baselines/bird_B_edmcgs40k-markov}{mid_lpips}{0.084}{0.003}{3}
\resultdef{baselines/bird_B_edmcgs40k-markov}{mid_mask_lpips}{0.232}{0.011}{3}
\resultdef{baselines/bird_B_edmcgs40k-markov}{mid_mask_psnr}{24.25}{0.50}{3}
\resultdef{baselines/bird_B_edmcgs40k-markov}{mid_mask_ssim}{0.758}{0.005}{3}
\resultdef{baselines/bird_B_edmcgs40k-markov}{mid_psnr}{32.08}{0.38}{3}
\resultdef{baselines/bird_B_edmcgs40k-markov}{mid_ssim}{0.904}{0.001}{3}
\resultdef{baselines/bird_B_edmcgs40k-markov}{n_dynamic}{8035}{652}{3}
\resultdef{baselines/bird_B_edmcgs40k-markov}{n_static}{0}{0}{3}
\resultdef{baselines/bird_B_edmcgs40k-markov}{psnr}{32.53}{0.38}{3}
\resultdef{baselines/bird_B_edmcgs40k-markov}{ssim}{0.905}{0.001}{3}
\resultdef{baselines/bird_B_edmcgs40k-markov}{train_minutes}{19}{0}{3}
\resultdef{baselines/bird_C_ed3dgs30k}{iter_ms_p50}{84}{10}{3}
\resultdef{baselines/bird_C_ed3dgs30k}{iter_ms_p95}{109}{13}{3}
\resultdef{baselines/bird_C_ed3dgs30k}{lpips}{0.070}{0.003}{3}
\resultdef{baselines/bird_C_ed3dgs30k}{mask_lpips}{0.166}{0.008}{3}
\resultdef{baselines/bird_C_ed3dgs30k}{mask_psnr}{25.95}{0.29}{3}
\resultdef{baselines/bird_C_ed3dgs30k}{mask_ssim}{0.748}{0.003}{3}
\resultdef{baselines/bird_C_ed3dgs30k}{mid_lpips}{0.076}{0.002}{3}
\resultdef{baselines/bird_C_ed3dgs30k}{mid_mask_lpips}{0.185}{0.006}{3}
\resultdef{baselines/bird_C_ed3dgs30k}{mid_mask_psnr}{25.30}{0.11}{3}
\resultdef{baselines/bird_C_ed3dgs30k}{mid_mask_ssim}{0.738}{0.001}{3}
\resultdef{baselines/bird_C_ed3dgs30k}{mid_psnr}{32.13}{0.09}{3}
\resultdef{baselines/bird_C_ed3dgs30k}{mid_ssim}{0.895}{0.000}{3}
\resultdef{baselines/bird_C_ed3dgs30k}{n_dynamic}{26409}{3727}{3}
\resultdef{baselines/bird_C_ed3dgs30k}{n_static}{172498}{17023}{3}
\resultdef{baselines/bird_C_ed3dgs30k}{psnr}{32.63}{0.21}{3}
\resultdef{baselines/bird_C_ed3dgs30k}{ssim}{0.897}{0.000}{3}
\resultdef{baselines/bird_C_ed3dgs30k}{train_minutes}{39}{4}{3}
\resultdef{baselines/bird_C_ed3dgs30k-drop10}{iter_ms_p50}{59}{21}{3}
\resultdef{baselines/bird_C_ed3dgs30k-drop10}{iter_ms_p95}{84}{25}{3}
\resultdef{baselines/bird_C_ed3dgs30k-drop10}{lpips}{0.082}{0.005}{3}
\resultdef{baselines/bird_C_ed3dgs30k-drop10}{mask_lpips}{0.199}{0.013}{3}
\resultdef{baselines/bird_C_ed3dgs30k-drop10}{mask_psnr}{24.19}{0.63}{3}
\resultdef{baselines/bird_C_ed3dgs30k-drop10}{mask_ssim}{0.733}{0.006}{3}
\resultdef{baselines/bird_C_ed3dgs30k-drop10}{mid_lpips}{0.090}{0.005}{3}
\resultdef{baselines/bird_C_ed3dgs30k-drop10}{mid_mask_lpips}{0.223}{0.012}{3}
\resultdef{baselines/bird_C_ed3dgs30k-drop10}{mid_mask_psnr}{23.38}{0.50}{3}
\resultdef{baselines/bird_C_ed3dgs30k-drop10}{mid_mask_ssim}{0.725}{0.004}{3}
\resultdef{baselines/bird_C_ed3dgs30k-drop10}{mid_psnr}{30.57}{0.42}{3}
\resultdef{baselines/bird_C_ed3dgs30k-drop10}{mid_ssim}{0.891}{0.001}{3}
\resultdef{baselines/bird_C_ed3dgs30k-drop10}{n_dynamic}{7074}{12193}{3}
\resultdef{baselines/bird_C_ed3dgs30k-drop10}{n_static}{195029}{35230}{3}
\resultdef{baselines/bird_C_ed3dgs30k-drop10}{psnr}{31.20}{0.52}{3}
\resultdef{baselines/bird_C_ed3dgs30k-drop10}{ssim}{0.893}{0.001}{3}
\resultdef{baselines/bird_C_ed3dgs30k-drop10}{train_minutes}{29}{8}{3}
\resultdef{baselines/bird_C_ed3dgs30k-ecmnoise}{iter_ms_p50}{68}{16}{3}
\resultdef{baselines/bird_C_ed3dgs30k-ecmnoise}{iter_ms_p95}{88}{13}{3}
\resultdef{baselines/bird_C_ed3dgs30k-ecmnoise}{lpips}{0.082}{0.013}{3}
\resultdef{baselines/bird_C_ed3dgs30k-ecmnoise}{mask_lpips}{0.196}{0.032}{3}
\resultdef{baselines/bird_C_ed3dgs30k-ecmnoise}{mask_psnr}{24.78}{1.21}{3}
\resultdef{baselines/bird_C_ed3dgs30k-ecmnoise}{mask_ssim}{0.738}{0.009}{3}
\resultdef{baselines/bird_C_ed3dgs30k-ecmnoise}{mid_lpips}{0.085}{0.010}{3}
\resultdef{baselines/bird_C_ed3dgs30k-ecmnoise}{mid_mask_lpips}{0.210}{0.027}{3}
\resultdef{baselines/bird_C_ed3dgs30k-ecmnoise}{mid_mask_psnr}{24.46}{0.90}{3}
\resultdef{baselines/bird_C_ed3dgs30k-ecmnoise}{mid_mask_ssim}{0.733}{0.005}{3}
\resultdef{baselines/bird_C_ed3dgs30k-ecmnoise}{mid_psnr}{31.41}{0.77}{3}
\resultdef{baselines/bird_C_ed3dgs30k-ecmnoise}{mid_ssim}{0.894}{0.001}{3}
\resultdef{baselines/bird_C_ed3dgs30k-ecmnoise}{n_dynamic}{8316}{14051}{3}
\resultdef{baselines/bird_C_ed3dgs30k-ecmnoise}{n_static}{210295}{43729}{3}
\resultdef{baselines/bird_C_ed3dgs30k-ecmnoise}{psnr}{31.56}{1.07}{3}
\resultdef{baselines/bird_C_ed3dgs30k-ecmnoise}{ssim}{0.894}{0.003}{3}
\resultdef{baselines/bird_C_ed3dgs30k-ecmnoise}{train_minutes}{33}{5}{3}
\resultdef{baselines/bird_C_ed3dgs30k-rawev}{iter_ms_p50}{71}{15}{3}
\resultdef{baselines/bird_C_ed3dgs30k-rawev}{iter_ms_p95}{93}{22}{3}
\resultdef{baselines/bird_C_ed3dgs30k-rawev}{lpips}{0.088}{0.008}{3}
\resultdef{baselines/bird_C_ed3dgs30k-rawev}{mask_lpips}{0.194}{0.022}{3}
\resultdef{baselines/bird_C_ed3dgs30k-rawev}{mask_psnr}{24.59}{0.70}{3}
\resultdef{baselines/bird_C_ed3dgs30k-rawev}{mask_ssim}{0.727}{0.003}{3}
\resultdef{baselines/bird_C_ed3dgs30k-rawev}{mid_lpips}{0.095}{0.008}{3}
\resultdef{baselines/bird_C_ed3dgs30k-rawev}{mid_mask_lpips}{0.214}{0.019}{3}
\resultdef{baselines/bird_C_ed3dgs30k-rawev}{mid_mask_psnr}{24.02}{0.51}{3}
\resultdef{baselines/bird_C_ed3dgs30k-rawev}{mid_mask_ssim}{0.719}{0.001}{3}
\resultdef{baselines/bird_C_ed3dgs30k-rawev}{mid_psnr}{30.61}{0.35}{3}
\resultdef{baselines/bird_C_ed3dgs30k-rawev}{mid_ssim}{0.885}{0.001}{3}
\resultdef{baselines/bird_C_ed3dgs30k-rawev}{n_dynamic}{10029}{15084}{3}
\resultdef{baselines/bird_C_ed3dgs30k-rawev}{n_static}{199009}{42331}{3}
\resultdef{baselines/bird_C_ed3dgs30k-rawev}{psnr}{31.05}{0.48}{3}
\resultdef{baselines/bird_C_ed3dgs30k-rawev}{ssim}{0.888}{0.001}{3}
\resultdef{baselines/bird_C_ed3dgs30k-rawev}{train_minutes}{34}{7}{3}
\resultdef{baselines/bird_C_ed3dgs50k}{iter_ms_p50}{64}{10}{3}
\resultdef{baselines/bird_C_ed3dgs50k}{iter_ms_p95}{88}{6}{3}
\resultdef{baselines/bird_C_ed3dgs50k}{lpips}{0.071}{0.008}{3}
\resultdef{baselines/bird_C_ed3dgs50k}{mask_lpips}{0.170}{0.023}{3}
\resultdef{baselines/bird_C_ed3dgs50k}{mask_psnr}{25.38}{1.06}{3}
\resultdef{baselines/bird_C_ed3dgs50k}{mask_ssim}{0.741}{0.012}{3}
\resultdef{baselines/bird_C_ed3dgs50k}{mid_lpips}{0.078}{0.009}{3}
\resultdef{baselines/bird_C_ed3dgs50k}{mid_mask_lpips}{0.191}{0.025}{3}
\resultdef{baselines/bird_C_ed3dgs50k}{mid_mask_psnr}{24.76}{0.89}{3}
\resultdef{baselines/bird_C_ed3dgs50k}{mid_mask_ssim}{0.730}{0.008}{3}
\resultdef{baselines/bird_C_ed3dgs50k}{mid_psnr}{31.70}{0.62}{3}
\resultdef{baselines/bird_C_ed3dgs50k}{mid_ssim}{0.892}{0.002}{3}
\resultdef{baselines/bird_C_ed3dgs50k}{n_dynamic}{7587}{12607}{3}
\resultdef{baselines/bird_C_ed3dgs50k}{n_static}{235643}{25210}{3}
\resultdef{baselines/bird_C_ed3dgs50k}{psnr}{32.18}{0.72}{3}
\resultdef{baselines/bird_C_ed3dgs50k}{ssim}{0.895}{0.002}{3}
\resultdef{baselines/bird_C_ed3dgs50k}{train_minutes}{56}{6}{3}
\resultdef{baselines/bird_C_edmcgs40k}{iter_ms_p50}{21}{0}{3}
\resultdef{baselines/bird_C_edmcgs40k}{iter_ms_p95}{40}{1}{3}
\resultdef{baselines/bird_C_edmcgs40k}{lpips}{0.086}{0.001}{3}
\resultdef{baselines/bird_C_edmcgs40k}{mask_lpips}{0.232}{0.001}{3}
\resultdef{baselines/bird_C_edmcgs40k}{mask_psnr}{22.94}{0.14}{3}
\resultdef{baselines/bird_C_edmcgs40k}{mask_ssim}{0.738}{0.003}{3}
\resultdef{baselines/bird_C_edmcgs40k}{mid_lpips}{0.091}{0.001}{3}
\resultdef{baselines/bird_C_edmcgs40k}{mid_mask_lpips}{0.250}{0.002}{3}
\resultdef{baselines/bird_C_edmcgs40k}{mid_mask_psnr}{21.45}{0.12}{3}
\resultdef{baselines/bird_C_edmcgs40k}{mid_mask_ssim}{0.720}{0.003}{3}
\resultdef{baselines/bird_C_edmcgs40k}{mid_psnr}{29.66}{0.12}{3}
\resultdef{baselines/bird_C_edmcgs40k}{mid_ssim}{0.896}{0.000}{3}
\resultdef{baselines/bird_C_edmcgs40k}{n_dynamic}{7598}{426}{3}
\resultdef{baselines/bird_C_edmcgs40k}{n_static}{0}{0}{3}
\resultdef{baselines/bird_C_edmcgs40k}{psnr}{30.91}{0.08}{3}
\resultdef{baselines/bird_C_edmcgs40k}{ssim}{0.899}{0.000}{3}
\resultdef{baselines/bird_C_edmcgs40k}{train_minutes}{16}{0}{3}
\resultdef{baselines/bird_C_edmcgs40k-markov}{iter_ms_p50}{22}{1}{3}
\resultdef{baselines/bird_C_edmcgs40k-markov}{iter_ms_p95}{46}{1}{3}
\resultdef{baselines/bird_C_edmcgs40k-markov}{lpips}{0.098}{0.020}{3}
\resultdef{baselines/bird_C_edmcgs40k-markov}{mask_lpips}{0.252}{0.038}{3}
\resultdef{baselines/bird_C_edmcgs40k-markov}{mask_psnr}{22.85}{0.45}{3}
\resultdef{baselines/bird_C_edmcgs40k-markov}{mask_ssim}{0.735}{0.007}{3}
\resultdef{baselines/bird_C_edmcgs40k-markov}{mid_lpips}{0.103}{0.021}{3}
\resultdef{baselines/bird_C_edmcgs40k-markov}{mid_mask_lpips}{0.271}{0.040}{3}
\resultdef{baselines/bird_C_edmcgs40k-markov}{mid_mask_psnr}{21.45}{0.39}{3}
\resultdef{baselines/bird_C_edmcgs40k-markov}{mid_mask_ssim}{0.719}{0.006}{3}
\resultdef{baselines/bird_C_edmcgs40k-markov}{mid_psnr}{29.32}{0.85}{3}
\resultdef{baselines/bird_C_edmcgs40k-markov}{mid_ssim}{0.892}{0.008}{3}
\resultdef{baselines/bird_C_edmcgs40k-markov}{n_dynamic}{7999}{897}{3}
\resultdef{baselines/bird_C_edmcgs40k-markov}{n_static}{0}{0}{3}
\resultdef{baselines/bird_C_edmcgs40k-markov}{psnr}{30.50}{0.90}{3}
\resultdef{baselines/bird_C_edmcgs40k-markov}{ssim}{0.895}{0.007}{3}
\resultdef{baselines/bird_C_edmcgs40k-markov}{train_minutes}{17}{1}{3}
\resultdef{baselines/excavator_A_ed3dgs30k}{iter_ms_p50}{92}{30}{3}
\resultdef{baselines/excavator_A_ed3dgs30k}{iter_ms_p95}{116}{39}{3}
\resultdef{baselines/excavator_A_ed3dgs30k}{lpips}{0.068}{0.002}{3}
\resultdef{baselines/excavator_A_ed3dgs30k}{mask_lpips}{0.097}{0.004}{3}
\resultdef{baselines/excavator_A_ed3dgs30k}{mask_psnr}{29.04}{0.15}{3}
\resultdef{baselines/excavator_A_ed3dgs30k}{mask_ssim}{0.852}{0.002}{3}
\resultdef{baselines/excavator_A_ed3dgs30k}{mid_lpips}{0.068}{0.002}{3}
\resultdef{baselines/excavator_A_ed3dgs30k}{mid_mask_lpips}{0.098}{0.003}{3}
\resultdef{baselines/excavator_A_ed3dgs30k}{mid_mask_psnr}{29.05}{0.09}{3}
\resultdef{baselines/excavator_A_ed3dgs30k}{mid_mask_ssim}{0.851}{0.002}{3}
\resultdef{baselines/excavator_A_ed3dgs30k}{mid_psnr}{34.19}{0.08}{3}
\resultdef{baselines/excavator_A_ed3dgs30k}{mid_ssim}{0.936}{0.001}{3}
\resultdef{baselines/excavator_A_ed3dgs30k}{n_dynamic}{43252}{3716}{3}
\resultdef{baselines/excavator_A_ed3dgs30k}{n_static}{66662}{4428}{3}
\resultdef{baselines/excavator_A_ed3dgs30k}{psnr}{34.16}{0.13}{3}
\resultdef{baselines/excavator_A_ed3dgs30k}{ssim}{0.936}{0.001}{3}
\resultdef{baselines/excavator_A_ed3dgs30k}{train_minutes}{43}{12}{3}
\resultdef{baselines/excavator_B_ed3dgs30k}{iter_ms_p50}{81}{17}{3}
\resultdef{baselines/excavator_B_ed3dgs30k}{iter_ms_p95}{116}{20}{3}
\resultdef{baselines/excavator_B_ed3dgs30k}{lpips}{0.079}{0.005}{3}
\resultdef{baselines/excavator_B_ed3dgs30k}{mask_lpips}{0.117}{0.008}{3}
\resultdef{baselines/excavator_B_ed3dgs30k}{mask_psnr}{28.16}{0.46}{3}
\resultdef{baselines/excavator_B_ed3dgs30k}{mask_ssim}{0.833}{0.007}{3}
\resultdef{baselines/excavator_B_ed3dgs30k}{mid_lpips}{0.080}{0.005}{3}
\resultdef{baselines/excavator_B_ed3dgs30k}{mid_mask_lpips}{0.120}{0.009}{3}
\resultdef{baselines/excavator_B_ed3dgs30k}{mid_mask_psnr}{27.96}{0.45}{3}
\resultdef{baselines/excavator_B_ed3dgs30k}{mid_mask_ssim}{0.828}{0.007}{3}
\resultdef{baselines/excavator_B_ed3dgs30k}{mid_psnr}{33.07}{0.41}{3}
\resultdef{baselines/excavator_B_ed3dgs30k}{mid_ssim}{0.929}{0.002}{3}
\resultdef{baselines/excavator_B_ed3dgs30k}{n_dynamic}{24385}{9429}{3}
\resultdef{baselines/excavator_B_ed3dgs30k}{n_static}{91452}{12819}{3}
\resultdef{baselines/excavator_B_ed3dgs30k}{psnr}{33.21}{0.41}{3}
\resultdef{baselines/excavator_B_ed3dgs30k}{ssim}{0.930}{0.002}{3}
\resultdef{baselines/excavator_B_ed3dgs30k}{train_minutes}{39}{6}{3}
\resultdef{baselines/excavator_B_ed3dgs30k-drop10}{iter_ms_p50}{80}{16}{3}
\resultdef{baselines/excavator_B_ed3dgs30k-drop10}{iter_ms_p95}{113}{17}{3}
\resultdef{baselines/excavator_B_ed3dgs30k-drop10}{lpips}{0.083}{0.001}{3}
\resultdef{baselines/excavator_B_ed3dgs30k-drop10}{mask_lpips}{0.125}{0.002}{3}
\resultdef{baselines/excavator_B_ed3dgs30k-drop10}{mask_psnr}{27.60}{0.11}{3}
\resultdef{baselines/excavator_B_ed3dgs30k-drop10}{mask_ssim}{0.825}{0.002}{3}
\resultdef{baselines/excavator_B_ed3dgs30k-drop10}{mid_lpips}{0.084}{0.001}{3}
\resultdef{baselines/excavator_B_ed3dgs30k-drop10}{mid_mask_lpips}{0.127}{0.002}{3}
\resultdef{baselines/excavator_B_ed3dgs30k-drop10}{mid_mask_psnr}{27.35}{0.10}{3}
\resultdef{baselines/excavator_B_ed3dgs30k-drop10}{mid_mask_ssim}{0.820}{0.002}{3}
\resultdef{baselines/excavator_B_ed3dgs30k-drop10}{mid_psnr}{32.42}{0.14}{3}
\resultdef{baselines/excavator_B_ed3dgs30k-drop10}{mid_ssim}{0.926}{0.001}{3}
\resultdef{baselines/excavator_B_ed3dgs30k-drop10}{n_dynamic}{24885}{9020}{3}
\resultdef{baselines/excavator_B_ed3dgs30k-drop10}{n_static}{88563}{9748}{3}
\resultdef{baselines/excavator_B_ed3dgs30k-drop10}{psnr}{32.60}{0.15}{3}
\resultdef{baselines/excavator_B_ed3dgs30k-drop10}{ssim}{0.927}{0.001}{3}
\resultdef{baselines/excavator_B_ed3dgs30k-drop10}{train_minutes}{39}{6}{3}
\resultdef{baselines/excavator_B_ed3dgs30k-evstart5k}{iter_ms_p50}{87}{14}{3}
\resultdef{baselines/excavator_B_ed3dgs30k-evstart5k}{iter_ms_p95}{120}{12}{3}
\resultdef{baselines/excavator_B_ed3dgs30k-evstart5k}{lpips}{0.085}{0.012}{3}
\resultdef{baselines/excavator_B_ed3dgs30k-evstart5k}{mask_lpips}{0.127}{0.015}{3}
\resultdef{baselines/excavator_B_ed3dgs30k-evstart5k}{mask_psnr}{27.56}{1.08}{3}
\resultdef{baselines/excavator_B_ed3dgs30k-evstart5k}{mask_ssim}{0.824}{0.013}{3}
\resultdef{baselines/excavator_B_ed3dgs30k-evstart5k}{mid_lpips}{0.086}{0.013}{3}
\resultdef{baselines/excavator_B_ed3dgs30k-evstart5k}{mid_mask_lpips}{0.128}{0.015}{3}
\resultdef{baselines/excavator_B_ed3dgs30k-evstart5k}{mid_mask_psnr}{27.44}{1.07}{3}
\resultdef{baselines/excavator_B_ed3dgs30k-evstart5k}{mid_mask_ssim}{0.821}{0.014}{3}
\resultdef{baselines/excavator_B_ed3dgs30k-evstart5k}{mid_psnr}{32.52}{1.06}{3}
\resultdef{baselines/excavator_B_ed3dgs30k-evstart5k}{mid_ssim}{0.926}{0.004}{3}
\resultdef{baselines/excavator_B_ed3dgs30k-evstart5k}{n_dynamic}{17392}{14180}{3}
\resultdef{baselines/excavator_B_ed3dgs30k-evstart5k}{n_static}{109634}{25402}{3}
\resultdef{baselines/excavator_B_ed3dgs30k-evstart5k}{psnr}{32.60}{1.03}{3}
\resultdef{baselines/excavator_B_ed3dgs30k-evstart5k}{ssim}{0.927}{0.004}{3}
\resultdef{baselines/excavator_B_ed3dgs30k-evstart5k}{train_minutes}{44}{6}{3}
\resultdef{baselines/excavator_B_ed3dgs30k-frozenC}{iter_ms_p50}{98}{12}{3}
\resultdef{baselines/excavator_B_ed3dgs30k-frozenC}{iter_ms_p95}{129}{8}{3}
\resultdef{baselines/excavator_B_ed3dgs30k-frozenC}{lpips}{0.079}{0.001}{3}
\resultdef{baselines/excavator_B_ed3dgs30k-frozenC}{mask_lpips}{0.117}{0.001}{3}
\resultdef{baselines/excavator_B_ed3dgs30k-frozenC}{mask_psnr}{28.18}{0.02}{3}
\resultdef{baselines/excavator_B_ed3dgs30k-frozenC}{mask_ssim}{0.832}{0.001}{3}
\resultdef{baselines/excavator_B_ed3dgs30k-frozenC}{mid_lpips}{0.081}{0.001}{3}
\resultdef{baselines/excavator_B_ed3dgs30k-frozenC}{mid_mask_lpips}{0.121}{0.002}{3}
\resultdef{baselines/excavator_B_ed3dgs30k-frozenC}{mid_mask_psnr}{27.92}{0.06}{3}
\resultdef{baselines/excavator_B_ed3dgs30k-frozenC}{mid_mask_ssim}{0.827}{0.002}{3}
\resultdef{baselines/excavator_B_ed3dgs30k-frozenC}{mid_psnr}{32.94}{0.04}{3}
\resultdef{baselines/excavator_B_ed3dgs30k-frozenC}{mid_ssim}{0.928}{0.001}{3}
\resultdef{baselines/excavator_B_ed3dgs30k-frozenC}{n_dynamic}{36631}{5162}{3}
\resultdef{baselines/excavator_B_ed3dgs30k-frozenC}{n_static}{80456}{5060}{3}
\resultdef{baselines/excavator_B_ed3dgs30k-frozenC}{psnr}{33.13}{0.04}{3}
\resultdef{baselines/excavator_B_ed3dgs30k-frozenC}{ssim}{0.929}{0.000}{3}
\resultdef{baselines/excavator_B_ed3dgs30k-frozenC}{train_minutes}{45}{5}{3}
\resultdef{baselines/excavator_B_ed3dgs50k}{iter_ms_p50}{77}{15}{3}
\resultdef{baselines/excavator_B_ed3dgs50k}{iter_ms_p95}{109}{22}{3}
\resultdef{baselines/excavator_B_ed3dgs50k}{lpips}{0.070}{0.001}{3}
\resultdef{baselines/excavator_B_ed3dgs50k}{mask_lpips}{0.104}{0.003}{3}
\resultdef{baselines/excavator_B_ed3dgs50k}{mask_psnr}{28.88}{0.10}{3}
\resultdef{baselines/excavator_B_ed3dgs50k}{mask_ssim}{0.841}{0.002}{3}
\resultdef{baselines/excavator_B_ed3dgs50k}{mid_lpips}{0.071}{0.002}{3}
\resultdef{baselines/excavator_B_ed3dgs50k}{mid_mask_lpips}{0.107}{0.003}{3}
\resultdef{baselines/excavator_B_ed3dgs50k}{mid_mask_psnr}{28.61}{0.13}{3}
\resultdef{baselines/excavator_B_ed3dgs50k}{mid_mask_ssim}{0.835}{0.002}{3}
\resultdef{baselines/excavator_B_ed3dgs50k}{mid_psnr}{33.67}{0.10}{3}
\resultdef{baselines/excavator_B_ed3dgs50k}{mid_ssim}{0.931}{0.001}{3}
\resultdef{baselines/excavator_B_ed3dgs50k}{n_dynamic}{18029}{13057}{3}
\resultdef{baselines/excavator_B_ed3dgs50k}{n_static}{113182}{11747}{3}
\resultdef{baselines/excavator_B_ed3dgs50k}{psnr}{33.86}{0.05}{3}
\resultdef{baselines/excavator_B_ed3dgs50k}{ssim}{0.932}{0.000}{3}
\resultdef{baselines/excavator_B_ed3dgs50k}{train_minutes}{66}{12}{3}
\resultdef{baselines/excavator_B_edmcgs40k}{iter_ms_p50}{22}{0}{3}
\resultdef{baselines/excavator_B_edmcgs40k}{iter_ms_p95}{45}{2}{3}
\resultdef{baselines/excavator_B_edmcgs40k}{lpips}{0.120}{0.024}{3}
\resultdef{baselines/excavator_B_edmcgs40k}{mask_lpips}{0.186}{0.037}{3}
\resultdef{baselines/excavator_B_edmcgs40k}{mask_psnr}{25.45}{0.95}{3}
\resultdef{baselines/excavator_B_edmcgs40k}{mask_ssim}{0.788}{0.020}{3}
\resultdef{baselines/excavator_B_edmcgs40k}{mid_lpips}{0.121}{0.024}{3}
\resultdef{baselines/excavator_B_edmcgs40k}{mid_mask_lpips}{0.187}{0.037}{3}
\resultdef{baselines/excavator_B_edmcgs40k}{mid_mask_psnr}{25.19}{0.94}{3}
\resultdef{baselines/excavator_B_edmcgs40k}{mid_mask_ssim}{0.784}{0.021}{3}
\resultdef{baselines/excavator_B_edmcgs40k}{mid_psnr}{30.61}{1.18}{3}
\resultdef{baselines/excavator_B_edmcgs40k}{mid_ssim}{0.910}{0.011}{3}
\resultdef{baselines/excavator_B_edmcgs40k}{n_dynamic}{7531}{333}{3}
\resultdef{baselines/excavator_B_edmcgs40k}{n_static}{0}{0}{3}
\resultdef{baselines/excavator_B_edmcgs40k}{psnr}{30.82}{1.19}{3}
\resultdef{baselines/excavator_B_edmcgs40k}{ssim}{0.911}{0.011}{3}
\resultdef{baselines/excavator_B_edmcgs40k}{train_minutes}{17}{0}{3}
\resultdef{baselines/excavator_B_edmcgs40k-markov}{iter_ms_p50}{26}{1}{3}
\resultdef{baselines/excavator_B_edmcgs40k-markov}{iter_ms_p95}{56}{4}{3}
\resultdef{baselines/excavator_B_edmcgs40k-markov}{lpips}{0.160}{0.024}{3}
\resultdef{baselines/excavator_B_edmcgs40k-markov}{mask_lpips}{0.248}{0.038}{3}
\resultdef{baselines/excavator_B_edmcgs40k-markov}{mask_psnr}{23.90}{1.17}{3}
\resultdef{baselines/excavator_B_edmcgs40k-markov}{mask_ssim}{0.750}{0.029}{3}
\resultdef{baselines/excavator_B_edmcgs40k-markov}{mid_lpips}{0.161}{0.024}{3}
\resultdef{baselines/excavator_B_edmcgs40k-markov}{mid_mask_lpips}{0.249}{0.038}{3}
\resultdef{baselines/excavator_B_edmcgs40k-markov}{mid_mask_psnr}{23.66}{1.11}{3}
\resultdef{baselines/excavator_B_edmcgs40k-markov}{mid_mask_ssim}{0.745}{0.028}{3}
\resultdef{baselines/excavator_B_edmcgs40k-markov}{mid_psnr}{28.96}{1.02}{3}
\resultdef{baselines/excavator_B_edmcgs40k-markov}{mid_ssim}{0.894}{0.010}{3}
\resultdef{baselines/excavator_B_edmcgs40k-markov}{n_dynamic}{6793}{896}{3}
\resultdef{baselines/excavator_B_edmcgs40k-markov}{n_static}{0}{0}{3}
\resultdef{baselines/excavator_B_edmcgs40k-markov}{psnr}{29.16}{1.07}{3}
\resultdef{baselines/excavator_B_edmcgs40k-markov}{ssim}{0.895}{0.010}{3}
\resultdef{baselines/excavator_B_edmcgs40k-markov}{train_minutes}{20}{1}{3}
\resultdef{baselines/excavator_C_ed3dgs30k}{iter_ms_p50}{85}{5}{3}
\resultdef{baselines/excavator_C_ed3dgs30k}{iter_ms_p95}{120}{2}{3}
\resultdef{baselines/excavator_C_ed3dgs30k}{lpips}{0.092}{0.003}{3}
\resultdef{baselines/excavator_C_ed3dgs30k}{mask_lpips}{0.134}{0.003}{3}
\resultdef{baselines/excavator_C_ed3dgs30k}{mask_psnr}{26.84}{0.05}{3}
\resultdef{baselines/excavator_C_ed3dgs30k}{mask_ssim}{0.805}{0.002}{3}
\resultdef{baselines/excavator_C_ed3dgs30k}{mid_lpips}{0.101}{0.003}{3}
\resultdef{baselines/excavator_C_ed3dgs30k}{mid_mask_lpips}{0.144}{0.002}{3}
\resultdef{baselines/excavator_C_ed3dgs30k}{mid_mask_psnr}{26.29}{0.11}{3}
\resultdef{baselines/excavator_C_ed3dgs30k}{mid_mask_ssim}{0.795}{0.004}{3}
\resultdef{baselines/excavator_C_ed3dgs30k}{mid_psnr}{31.25}{0.05}{3}
\resultdef{baselines/excavator_C_ed3dgs30k}{mid_ssim}{0.915}{0.001}{3}
\resultdef{baselines/excavator_C_ed3dgs30k}{n_dynamic}{16578}{3497}{3}
\resultdef{baselines/excavator_C_ed3dgs30k}{n_static}{113317}{12036}{3}
\resultdef{baselines/excavator_C_ed3dgs30k}{psnr}{31.76}{0.08}{3}
\resultdef{baselines/excavator_C_ed3dgs30k}{ssim}{0.918}{0.001}{3}
\resultdef{baselines/excavator_C_ed3dgs30k}{train_minutes}{40}{2}{3}
\resultdef{baselines/excavator_C_ed3dgs30k-drop10}{iter_ms_p50}{67}{15}{3}
\resultdef{baselines/excavator_C_ed3dgs30k-drop10}{iter_ms_p95}{90}{22}{3}
\resultdef{baselines/excavator_C_ed3dgs30k-drop10}{lpips}{0.108}{0.011}{3}
\resultdef{baselines/excavator_C_ed3dgs30k-drop10}{mask_lpips}{0.158}{0.015}{3}
\resultdef{baselines/excavator_C_ed3dgs30k-drop10}{mask_psnr}{25.32}{0.83}{3}
\resultdef{baselines/excavator_C_ed3dgs30k-drop10}{mask_ssim}{0.784}{0.011}{3}
\resultdef{baselines/excavator_C_ed3dgs30k-drop10}{mid_lpips}{0.120}{0.011}{3}
\resultdef{baselines/excavator_C_ed3dgs30k-drop10}{mid_mask_lpips}{0.173}{0.015}{3}
\resultdef{baselines/excavator_C_ed3dgs30k-drop10}{mid_mask_psnr}{24.62}{0.69}{3}
\resultdef{baselines/excavator_C_ed3dgs30k-drop10}{mid_mask_ssim}{0.771}{0.009}{3}
\resultdef{baselines/excavator_C_ed3dgs30k-drop10}{mid_psnr}{29.53}{0.63}{3}
\resultdef{baselines/excavator_C_ed3dgs30k-drop10}{mid_ssim}{0.906}{0.003}{3}
\resultdef{baselines/excavator_C_ed3dgs30k-drop10}{n_dynamic}{17066}{11764}{3}
\resultdef{baselines/excavator_C_ed3dgs30k-drop10}{n_static}{122958}{23023}{3}
\resultdef{baselines/excavator_C_ed3dgs30k-drop10}{psnr}{30.18}{0.77}{3}
\resultdef{baselines/excavator_C_ed3dgs30k-drop10}{ssim}{0.911}{0.004}{3}
\resultdef{baselines/excavator_C_ed3dgs30k-drop10}{train_minutes}{32}{7}{3}
\resultdef{baselines/excavator_C_ed3dgs50k}{iter_ms_p50}{74}{5}{3}
\resultdef{baselines/excavator_C_ed3dgs50k}{iter_ms_p95}{104}{12}{3}
\resultdef{baselines/excavator_C_ed3dgs50k}{lpips}{0.089}{0.006}{3}
\resultdef{baselines/excavator_C_ed3dgs50k}{mask_lpips}{0.132}{0.006}{3}
\resultdef{baselines/excavator_C_ed3dgs50k}{mask_psnr}{26.79}{0.22}{3}
\resultdef{baselines/excavator_C_ed3dgs50k}{mask_ssim}{0.800}{0.002}{3}
\resultdef{baselines/excavator_C_ed3dgs50k}{mid_lpips}{0.101}{0.007}{3}
\resultdef{baselines/excavator_C_ed3dgs50k}{mid_mask_lpips}{0.149}{0.004}{3}
\resultdef{baselines/excavator_C_ed3dgs50k}{mid_mask_psnr}{26.04}{0.16}{3}
\resultdef{baselines/excavator_C_ed3dgs50k}{mid_mask_ssim}{0.787}{0.001}{3}
\resultdef{baselines/excavator_C_ed3dgs50k}{mid_psnr}{31.05}{0.24}{3}
\resultdef{baselines/excavator_C_ed3dgs50k}{mid_ssim}{0.911}{0.001}{3}
\resultdef{baselines/excavator_C_ed3dgs50k}{n_dynamic}{14942}{6787}{3}
\resultdef{baselines/excavator_C_ed3dgs50k}{n_static}{133865}{18256}{3}
\resultdef{baselines/excavator_C_ed3dgs50k}{psnr}{31.76}{0.28}{3}
\resultdef{baselines/excavator_C_ed3dgs50k}{ssim}{0.916}{0.001}{3}
\resultdef{baselines/excavator_C_ed3dgs50k}{train_minutes}{64}{4}{3}
\resultdef{baselines/excavator_C_edmcgs40k}{iter_ms_p50}{22}{1}{3}
\resultdef{baselines/excavator_C_edmcgs40k}{iter_ms_p95}{46}{4}{3}
\resultdef{baselines/excavator_C_edmcgs40k}{lpips}{0.136}{0.034}{3}
\resultdef{baselines/excavator_C_edmcgs40k}{mask_lpips}{0.207}{0.049}{3}
\resultdef{baselines/excavator_C_edmcgs40k}{mask_psnr}{23.60}{1.13}{3}
\resultdef{baselines/excavator_C_edmcgs40k}{mask_ssim}{0.754}{0.031}{3}
\resultdef{baselines/excavator_C_edmcgs40k}{mid_lpips}{0.143}{0.034}{3}
\resultdef{baselines/excavator_C_edmcgs40k}{mid_mask_lpips}{0.220}{0.049}{3}
\resultdef{baselines/excavator_C_edmcgs40k}{mid_mask_psnr}{22.53}{0.95}{3}
\resultdef{baselines/excavator_C_edmcgs40k}{mid_mask_ssim}{0.739}{0.031}{3}
\resultdef{baselines/excavator_C_edmcgs40k}{mid_psnr}{28.16}{1.02}{3}
\resultdef{baselines/excavator_C_edmcgs40k}{mid_ssim}{0.896}{0.014}{3}
\resultdef{baselines/excavator_C_edmcgs40k}{n_dynamic}{7363}{1017}{3}
\resultdef{baselines/excavator_C_edmcgs40k}{n_static}{0}{0}{3}
\resultdef{baselines/excavator_C_edmcgs40k}{psnr}{29.15}{1.15}{3}
\resultdef{baselines/excavator_C_edmcgs40k}{ssim}{0.900}{0.014}{3}
\resultdef{baselines/excavator_C_edmcgs40k}{train_minutes}{17}{1}{3}
\resultdef{baselines/excavator_C_edmcgs40k-markov}{iter_ms_p50}{25}{0}{3}
\resultdef{baselines/excavator_C_edmcgs40k-markov}{iter_ms_p95}{55}{2}{3}
\resultdef{baselines/excavator_C_edmcgs40k-markov}{lpips}{0.136}{0.026}{3}
\resultdef{baselines/excavator_C_edmcgs40k-markov}{mask_lpips}{0.213}{0.045}{3}
\resultdef{baselines/excavator_C_edmcgs40k-markov}{mask_psnr}{23.58}{1.04}{3}
\resultdef{baselines/excavator_C_edmcgs40k-markov}{mask_ssim}{0.749}{0.031}{3}
\resultdef{baselines/excavator_C_edmcgs40k-markov}{mid_lpips}{0.143}{0.027}{3}
\resultdef{baselines/excavator_C_edmcgs40k-markov}{mid_mask_lpips}{0.225}{0.047}{3}
\resultdef{baselines/excavator_C_edmcgs40k-markov}{mid_mask_psnr}{22.61}{0.94}{3}
\resultdef{baselines/excavator_C_edmcgs40k-markov}{mid_mask_ssim}{0.734}{0.031}{3}
\resultdef{baselines/excavator_C_edmcgs40k-markov}{mid_psnr}{28.17}{1.06}{3}
\resultdef{baselines/excavator_C_edmcgs40k-markov}{mid_ssim}{0.895}{0.012}{3}
\resultdef{baselines/excavator_C_edmcgs40k-markov}{n_dynamic}{7662}{747}{3}
\resultdef{baselines/excavator_C_edmcgs40k-markov}{n_static}{0}{0}{3}
\resultdef{baselines/excavator_C_edmcgs40k-markov}{psnr}{29.10}{1.14}{3}
\resultdef{baselines/excavator_C_edmcgs40k-markov}{ssim}{0.899}{0.012}{3}
\resultdef{baselines/excavator_C_edmcgs40k-markov}{train_minutes}{20}{0}{3}
\resultdef{baselines/jeep_A_ed3dgs30k}{iter_ms_p50}{70}{8}{3}
\resultdef{baselines/jeep_A_ed3dgs30k}{iter_ms_p95}{98}{9}{3}
\resultdef{baselines/jeep_A_ed3dgs30k}{lpips}{0.082}{0.007}{3}
\resultdef{baselines/jeep_A_ed3dgs30k}{mask_lpips}{0.188}{0.021}{3}
\resultdef{baselines/jeep_A_ed3dgs30k}{mask_psnr}{26.04}{0.44}{3}
\resultdef{baselines/jeep_A_ed3dgs30k}{mask_ssim}{0.739}{0.015}{3}
\resultdef{baselines/jeep_A_ed3dgs30k}{mid_lpips}{0.082}{0.007}{3}
\resultdef{baselines/jeep_A_ed3dgs30k}{mid_mask_lpips}{0.190}{0.021}{3}
\resultdef{baselines/jeep_A_ed3dgs30k}{mid_mask_psnr}{26.03}{0.44}{3}
\resultdef{baselines/jeep_A_ed3dgs30k}{mid_mask_ssim}{0.738}{0.015}{3}
\resultdef{baselines/jeep_A_ed3dgs30k}{mid_psnr}{30.99}{0.43}{3}
\resultdef{baselines/jeep_A_ed3dgs30k}{mid_ssim}{0.882}{0.004}{3}
\resultdef{baselines/jeep_A_ed3dgs30k}{n_dynamic}{26042}{19610}{3}
\resultdef{baselines/jeep_A_ed3dgs30k}{n_static}{135739}{12233}{3}
\resultdef{baselines/jeep_A_ed3dgs30k}{psnr}{31.01}{0.42}{3}
\resultdef{baselines/jeep_A_ed3dgs30k}{ssim}{0.882}{0.004}{3}
\resultdef{baselines/jeep_A_ed3dgs30k}{train_minutes}{37}{5}{3}
\resultdef{baselines/jeep_B_ed3dgs30k}{iter_ms_p50}{65}{6}{3}
\resultdef{baselines/jeep_B_ed3dgs30k}{iter_ms_p95}{93}{7}{3}
\resultdef{baselines/jeep_B_ed3dgs30k}{lpips}{0.086}{0.004}{3}
\resultdef{baselines/jeep_B_ed3dgs30k}{mask_lpips}{0.209}{0.007}{3}
\resultdef{baselines/jeep_B_ed3dgs30k}{mask_psnr}{25.22}{0.10}{3}
\resultdef{baselines/jeep_B_ed3dgs30k}{mask_ssim}{0.713}{0.003}{3}
\resultdef{baselines/jeep_B_ed3dgs30k}{mid_lpips}{0.085}{0.003}{3}
\resultdef{baselines/jeep_B_ed3dgs30k}{mid_mask_lpips}{0.208}{0.007}{3}
\resultdef{baselines/jeep_B_ed3dgs30k}{mid_mask_psnr}{25.09}{0.10}{3}
\resultdef{baselines/jeep_B_ed3dgs30k}{mid_mask_ssim}{0.709}{0.002}{3}
\resultdef{baselines/jeep_B_ed3dgs30k}{mid_psnr}{30.26}{0.06}{3}
\resultdef{baselines/jeep_B_ed3dgs30k}{mid_ssim}{0.874}{0.001}{3}
\resultdef{baselines/jeep_B_ed3dgs30k}{n_dynamic}{6331}{613}{3}
\resultdef{baselines/jeep_B_ed3dgs30k}{n_static}{147910}{3922}{3}
\resultdef{baselines/jeep_B_ed3dgs30k}{psnr}{30.29}{0.11}{3}
\resultdef{baselines/jeep_B_ed3dgs30k}{ssim}{0.874}{0.001}{3}
\resultdef{baselines/jeep_B_ed3dgs30k}{train_minutes}{32}{2}{3}
\resultdef{baselines/jeep_B_ed3dgs30k-posefix-drop10}{iter_ms_p50}{82}{9}{3}
\resultdef{baselines/jeep_B_ed3dgs30k-posefix-drop10}{iter_ms_p95}{105}{19}{3}
\resultdef{baselines/jeep_B_ed3dgs30k-posefix-drop10}{lpips}{0.055}{0.000}{3}
\resultdef{baselines/jeep_B_ed3dgs30k-posefix-drop10}{mask_lpips}{0.135}{0.002}{3}
\resultdef{baselines/jeep_B_ed3dgs30k-posefix-drop10}{mask_psnr}{26.92}{0.05}{3}
\resultdef{baselines/jeep_B_ed3dgs30k-posefix-drop10}{mask_ssim}{0.778}{0.001}{3}
\resultdef{baselines/jeep_B_ed3dgs30k-posefix-drop10}{mid_lpips}{0.056}{0.000}{3}
\resultdef{baselines/jeep_B_ed3dgs30k-posefix-drop10}{mid_mask_lpips}{0.138}{0.002}{3}
\resultdef{baselines/jeep_B_ed3dgs30k-posefix-drop10}{mid_mask_psnr}{26.70}{0.04}{3}
\resultdef{baselines/jeep_B_ed3dgs30k-posefix-drop10}{mid_mask_ssim}{0.771}{0.001}{3}
\resultdef{baselines/jeep_B_ed3dgs30k-posefix-drop10}{mid_psnr}{31.87}{0.03}{3}
\resultdef{baselines/jeep_B_ed3dgs30k-posefix-drop10}{mid_ssim}{0.893}{0.000}{3}
\resultdef{baselines/jeep_B_ed3dgs30k-posefix-drop10}{n_dynamic}{23915}{1074}{3}
\resultdef{baselines/jeep_B_ed3dgs30k-posefix-drop10}{n_static}{96120}{7434}{3}
\resultdef{baselines/jeep_B_ed3dgs30k-posefix-drop10}{psnr}{32.04}{0.01}{3}
\resultdef{baselines/jeep_B_ed3dgs30k-posefix-drop10}{ssim}{0.895}{0.000}{3}
\resultdef{baselines/jeep_B_ed3dgs30k-posefix-drop10}{train_minutes}{38}{4}{3}
\resultdef{baselines/jeep_B_ed3dgs50k}{iter_ms_p50}{66}{5}{3}
\resultdef{baselines/jeep_B_ed3dgs50k}{iter_ms_p95}{106}{1}{3}
\resultdef{baselines/jeep_B_ed3dgs50k}{lpips}{0.076}{0.004}{3}
\resultdef{baselines/jeep_B_ed3dgs50k}{mask_lpips}{0.164}{0.012}{3}
\resultdef{baselines/jeep_B_ed3dgs50k}{mask_psnr}{25.84}{0.14}{3}
\resultdef{baselines/jeep_B_ed3dgs50k}{mask_ssim}{0.735}{0.005}{3}
\resultdef{baselines/jeep_B_ed3dgs50k}{mid_lpips}{0.074}{0.003}{3}
\resultdef{baselines/jeep_B_ed3dgs50k}{mid_mask_lpips}{0.163}{0.012}{3}
\resultdef{baselines/jeep_B_ed3dgs50k}{mid_mask_psnr}{25.65}{0.13}{3}
\resultdef{baselines/jeep_B_ed3dgs50k}{mid_mask_ssim}{0.729}{0.005}{3}
\resultdef{baselines/jeep_B_ed3dgs50k}{mid_psnr}{30.58}{0.10}{3}
\resultdef{baselines/jeep_B_ed3dgs50k}{mid_ssim}{0.878}{0.001}{3}
\resultdef{baselines/jeep_B_ed3dgs50k}{n_dynamic}{13158}{6436}{3}
\resultdef{baselines/jeep_B_ed3dgs50k}{n_static}{167310}{5722}{3}
\resultdef{baselines/jeep_B_ed3dgs50k}{psnr}{30.68}{0.10}{3}
\resultdef{baselines/jeep_B_ed3dgs50k}{ssim}{0.879}{0.002}{3}
\resultdef{baselines/jeep_B_ed3dgs50k}{train_minutes}{59}{2}{3}
\resultdef{baselines/jeep_B_edmcgs40k}{iter_ms_p50}{22}{1}{3}
\resultdef{baselines/jeep_B_edmcgs40k}{iter_ms_p95}{46}{2}{3}
\resultdef{baselines/jeep_B_edmcgs40k}{lpips}{0.106}{0.014}{3}
\resultdef{baselines/jeep_B_edmcgs40k}{mask_lpips}{0.294}{0.029}{3}
\resultdef{baselines/jeep_B_edmcgs40k}{mask_psnr}{23.21}{0.35}{3}
\resultdef{baselines/jeep_B_edmcgs40k}{mask_ssim}{0.663}{0.013}{3}
\resultdef{baselines/jeep_B_edmcgs40k}{mid_lpips}{0.105}{0.014}{3}
\resultdef{baselines/jeep_B_edmcgs40k}{mid_mask_lpips}{0.295}{0.030}{3}
\resultdef{baselines/jeep_B_edmcgs40k}{mid_mask_psnr}{23.09}{0.35}{3}
\resultdef{baselines/jeep_B_edmcgs40k}{mid_mask_ssim}{0.660}{0.014}{3}
\resultdef{baselines/jeep_B_edmcgs40k}{mid_psnr}{29.22}{0.63}{3}
\resultdef{baselines/jeep_B_edmcgs40k}{mid_ssim}{0.868}{0.006}{3}
\resultdef{baselines/jeep_B_edmcgs40k}{n_dynamic}{10369}{2515}{3}
\resultdef{baselines/jeep_B_edmcgs40k}{n_static}{0}{0}{3}
\resultdef{baselines/jeep_B_edmcgs40k}{psnr}{29.33}{0.63}{3}
\resultdef{baselines/jeep_B_edmcgs40k}{ssim}{0.869}{0.006}{3}
\resultdef{baselines/jeep_B_edmcgs40k}{train_minutes}{17}{1}{3}
\resultdef{baselines/jeep_B_edmcgs40k-markov}{iter_ms_p50}{26}{1}{3}
\resultdef{baselines/jeep_B_edmcgs40k-markov}{iter_ms_p95}{56}{3}{3}
\resultdef{baselines/jeep_B_edmcgs40k-markov}{lpips}{0.146}{0.025}{3}
\resultdef{baselines/jeep_B_edmcgs40k-markov}{mask_lpips}{0.371}{0.045}{3}
\resultdef{baselines/jeep_B_edmcgs40k-markov}{mask_psnr}{21.86}{0.83}{3}
\resultdef{baselines/jeep_B_edmcgs40k-markov}{mask_ssim}{0.615}{0.029}{3}
\resultdef{baselines/jeep_B_edmcgs40k-markov}{mid_lpips}{0.145}{0.025}{3}
\resultdef{baselines/jeep_B_edmcgs40k-markov}{mid_mask_lpips}{0.372}{0.045}{3}
\resultdef{baselines/jeep_B_edmcgs40k-markov}{mid_mask_psnr}{21.78}{0.83}{3}
\resultdef{baselines/jeep_B_edmcgs40k-markov}{mid_mask_ssim}{0.612}{0.029}{3}
\resultdef{baselines/jeep_B_edmcgs40k-markov}{mid_psnr}{27.42}{1.12}{3}
\resultdef{baselines/jeep_B_edmcgs40k-markov}{mid_ssim}{0.851}{0.011}{3}
\resultdef{baselines/jeep_B_edmcgs40k-markov}{n_dynamic}{7604}{1746}{3}
\resultdef{baselines/jeep_B_edmcgs40k-markov}{n_static}{0}{0}{3}
\resultdef{baselines/jeep_B_edmcgs40k-markov}{psnr}{27.51}{1.14}{3}
\resultdef{baselines/jeep_B_edmcgs40k-markov}{ssim}{0.852}{0.011}{3}
\resultdef{baselines/jeep_B_edmcgs40k-markov}{train_minutes}{20}{1}{3}
\resultdef{baselines/jeep_C_ed3dgs30k}{iter_ms_p50}{73}{3}{3}
\resultdef{baselines/jeep_C_ed3dgs30k}{iter_ms_p95}{106}{4}{3}
\resultdef{baselines/jeep_C_ed3dgs30k}{lpips}{0.090}{0.003}{3}
\resultdef{baselines/jeep_C_ed3dgs30k}{mask_lpips}{0.217}{0.006}{3}
\resultdef{baselines/jeep_C_ed3dgs30k}{mask_psnr}{24.43}{0.19}{3}
\resultdef{baselines/jeep_C_ed3dgs30k}{mask_ssim}{0.693}{0.006}{3}
\resultdef{baselines/jeep_C_ed3dgs30k}{mid_lpips}{0.093}{0.003}{3}
\resultdef{baselines/jeep_C_ed3dgs30k}{mid_mask_lpips}{0.224}{0.006}{3}
\resultdef{baselines/jeep_C_ed3dgs30k}{mid_mask_psnr}{24.12}{0.18}{3}
\resultdef{baselines/jeep_C_ed3dgs30k}{mid_mask_ssim}{0.682}{0.006}{3}
\resultdef{baselines/jeep_C_ed3dgs30k}{mid_psnr}{29.24}{0.17}{3}
\resultdef{baselines/jeep_C_ed3dgs30k}{mid_ssim}{0.863}{0.002}{3}
\resultdef{baselines/jeep_C_ed3dgs30k}{n_dynamic}{12828}{8041}{3}
\resultdef{baselines/jeep_C_ed3dgs30k}{n_static}{164468}{9665}{3}
\resultdef{baselines/jeep_C_ed3dgs30k}{psnr}{29.56}{0.19}{3}
\resultdef{baselines/jeep_C_ed3dgs30k}{ssim}{0.867}{0.002}{3}
\resultdef{baselines/jeep_C_ed3dgs30k}{train_minutes}{35}{0}{3}
\resultdef{baselines/jeep_C_ed3dgs30k-drop10}{iter_ms_p50}{65}{7}{3}
\resultdef{baselines/jeep_C_ed3dgs30k-drop10}{iter_ms_p95}{102}{13}{3}
\resultdef{baselines/jeep_C_ed3dgs30k-drop10}{lpips}{0.100}{0.001}{3}
\resultdef{baselines/jeep_C_ed3dgs30k-drop10}{mask_lpips}{0.249}{0.007}{3}
\resultdef{baselines/jeep_C_ed3dgs30k-drop10}{mask_psnr}{23.59}{0.13}{3}
\resultdef{baselines/jeep_C_ed3dgs30k-drop10}{mask_ssim}{0.667}{0.004}{3}
\resultdef{baselines/jeep_C_ed3dgs30k-drop10}{mid_lpips}{0.102}{0.000}{3}
\resultdef{baselines/jeep_C_ed3dgs30k-drop10}{mid_mask_lpips}{0.256}{0.007}{3}
\resultdef{baselines/jeep_C_ed3dgs30k-drop10}{mid_mask_psnr}{23.25}{0.09}{3}
\resultdef{baselines/jeep_C_ed3dgs30k-drop10}{mid_mask_ssim}{0.655}{0.003}{3}
\resultdef{baselines/jeep_C_ed3dgs30k-drop10}{mid_psnr}{28.71}{0.05}{3}
\resultdef{baselines/jeep_C_ed3dgs30k-drop10}{mid_ssim}{0.859}{0.001}{3}
\resultdef{baselines/jeep_C_ed3dgs30k-drop10}{n_dynamic}{3011}{1286}{3}
\resultdef{baselines/jeep_C_ed3dgs30k-drop10}{n_static}{165059}{9580}{3}
\resultdef{baselines/jeep_C_ed3dgs30k-drop10}{psnr}{28.98}{0.03}{3}
\resultdef{baselines/jeep_C_ed3dgs30k-drop10}{ssim}{0.862}{0.000}{3}
\resultdef{baselines/jeep_C_ed3dgs30k-drop10}{train_minutes}{34}{3}{3}
\resultdef{baselines/jeep_C_ed3dgs30k-oldpose}{iter_ms_p50}{62}{3}{3}
\resultdef{baselines/jeep_C_ed3dgs30k-oldpose}{iter_ms_p95}{93}{4}{3}
\resultdef{baselines/jeep_C_ed3dgs30k-oldpose}{lpips}{0.095}{0.001}{3}
\resultdef{baselines/jeep_C_ed3dgs30k-oldpose}{mask_lpips}{0.228}{0.005}{3}
\resultdef{baselines/jeep_C_ed3dgs30k-oldpose}{mask_psnr}{24.07}{0.10}{3}
\resultdef{baselines/jeep_C_ed3dgs30k-oldpose}{mask_ssim}{0.682}{0.003}{3}
\resultdef{baselines/jeep_C_ed3dgs30k-oldpose}{mid_lpips}{0.097}{0.001}{3}
\resultdef{baselines/jeep_C_ed3dgs30k-oldpose}{mid_mask_lpips}{0.234}{0.005}{3}
\resultdef{baselines/jeep_C_ed3dgs30k-oldpose}{mid_mask_psnr}{23.79}{0.13}{3}
\resultdef{baselines/jeep_C_ed3dgs30k-oldpose}{mid_mask_ssim}{0.672}{0.002}{3}
\resultdef{baselines/jeep_C_ed3dgs30k-oldpose}{mid_psnr}{28.99}{0.08}{3}
\resultdef{baselines/jeep_C_ed3dgs30k-oldpose}{mid_ssim}{0.860}{0.001}{3}
\resultdef{baselines/jeep_C_ed3dgs30k-oldpose}{n_dynamic}{3478}{1348}{3}
\resultdef{baselines/jeep_C_ed3dgs30k-oldpose}{n_static}{167171}{4141}{3}
\resultdef{baselines/jeep_C_ed3dgs30k-oldpose}{psnr}{29.29}{0.04}{3}
\resultdef{baselines/jeep_C_ed3dgs30k-oldpose}{ssim}{0.863}{0.000}{3}
\resultdef{baselines/jeep_C_ed3dgs30k-oldpose}{train_minutes}{31}{1}{3}
\resultdef{baselines/jeep_C_ed3dgs30k-oldpose-drop10}{iter_ms_p50}{70}{3}{3}
\resultdef{baselines/jeep_C_ed3dgs30k-oldpose-drop10}{iter_ms_p95}{103}{5}{3}
\resultdef{baselines/jeep_C_ed3dgs30k-oldpose-drop10}{lpips}{0.098}{0.008}{3}
\resultdef{baselines/jeep_C_ed3dgs30k-oldpose-drop10}{mask_lpips}{0.244}{0.014}{3}
\resultdef{baselines/jeep_C_ed3dgs30k-oldpose-drop10}{mask_psnr}{23.82}{0.26}{3}
\resultdef{baselines/jeep_C_ed3dgs30k-oldpose-drop10}{mask_ssim}{0.676}{0.007}{3}
\resultdef{baselines/jeep_C_ed3dgs30k-oldpose-drop10}{mid_lpips}{0.101}{0.007}{3}
\resultdef{baselines/jeep_C_ed3dgs30k-oldpose-drop10}{mid_mask_lpips}{0.253}{0.014}{3}
\resultdef{baselines/jeep_C_ed3dgs30k-oldpose-drop10}{mid_mask_psnr}{23.44}{0.23}{3}
\resultdef{baselines/jeep_C_ed3dgs30k-oldpose-drop10}{mid_mask_ssim}{0.663}{0.005}{3}
\resultdef{baselines/jeep_C_ed3dgs30k-oldpose-drop10}{mid_psnr}{28.86}{0.17}{3}
\resultdef{baselines/jeep_C_ed3dgs30k-oldpose-drop10}{mid_ssim}{0.861}{0.002}{3}
\resultdef{baselines/jeep_C_ed3dgs30k-oldpose-drop10}{n_dynamic}{14403}{2681}{3}
\resultdef{baselines/jeep_C_ed3dgs30k-oldpose-drop10}{n_static}{167749}{7415}{3}
\resultdef{baselines/jeep_C_ed3dgs30k-oldpose-drop10}{psnr}{29.19}{0.21}{3}
\resultdef{baselines/jeep_C_ed3dgs30k-oldpose-drop10}{ssim}{0.865}{0.002}{3}
\resultdef{baselines/jeep_C_ed3dgs30k-oldpose-drop10}{train_minutes}{34}{1}{3}
\resultdef{baselines/jeep_C_ed3dgs30k-posefix}{iter_ms_p50}{74}{23}{3}
\resultdef{baselines/jeep_C_ed3dgs30k-posefix}{iter_ms_p95}{96}{21}{3}
\resultdef{baselines/jeep_C_ed3dgs30k-posefix}{lpips}{0.059}{0.005}{3}
\resultdef{baselines/jeep_C_ed3dgs30k-posefix}{mask_lpips}{0.133}{0.019}{3}
\resultdef{baselines/jeep_C_ed3dgs30k-posefix}{mask_psnr}{25.94}{0.32}{3}
\resultdef{baselines/jeep_C_ed3dgs30k-posefix}{mask_ssim}{0.745}{0.009}{3}
\resultdef{baselines/jeep_C_ed3dgs30k-posefix}{mid_lpips}{0.062}{0.004}{3}
\resultdef{baselines/jeep_C_ed3dgs30k-posefix}{mid_mask_lpips}{0.139}{0.018}{3}
\resultdef{baselines/jeep_C_ed3dgs30k-posefix}{mid_mask_psnr}{25.61}{0.21}{3}
\resultdef{baselines/jeep_C_ed3dgs30k-posefix}{mid_mask_ssim}{0.732}{0.006}{3}
\resultdef{baselines/jeep_C_ed3dgs30k-posefix}{mid_psnr}{30.64}{0.09}{3}
\resultdef{baselines/jeep_C_ed3dgs30k-posefix}{mid_ssim}{0.879}{0.000}{3}
\resultdef{baselines/jeep_C_ed3dgs30k-posefix}{n_dynamic}{10668}{9664}{3}
\resultdef{baselines/jeep_C_ed3dgs30k-posefix}{n_static}{139575}{22385}{3}
\resultdef{baselines/jeep_C_ed3dgs30k-posefix}{psnr}{31.00}{0.08}{3}
\resultdef{baselines/jeep_C_ed3dgs30k-posefix}{ssim}{0.883}{0.001}{3}
\resultdef{baselines/jeep_C_ed3dgs30k-posefix}{train_minutes}{35}{8}{3}
\resultdef{baselines/jeep_C_ed3dgs30k-posefix-drop10}{iter_ms_p50}{79}{8}{3}
\resultdef{baselines/jeep_C_ed3dgs30k-posefix-drop10}{iter_ms_p95}{98}{8}{3}
\resultdef{baselines/jeep_C_ed3dgs30k-posefix-drop10}{lpips}{0.063}{0.001}{3}
\resultdef{baselines/jeep_C_ed3dgs30k-posefix-drop10}{mask_lpips}{0.151}{0.003}{3}
\resultdef{baselines/jeep_C_ed3dgs30k-posefix-drop10}{mask_psnr}{25.50}{0.08}{3}
\resultdef{baselines/jeep_C_ed3dgs30k-posefix-drop10}{mask_ssim}{0.731}{0.004}{3}
\resultdef{baselines/jeep_C_ed3dgs30k-posefix-drop10}{mid_lpips}{0.067}{0.001}{3}
\resultdef{baselines/jeep_C_ed3dgs30k-posefix-drop10}{mid_mask_lpips}{0.160}{0.003}{3}
\resultdef{baselines/jeep_C_ed3dgs30k-posefix-drop10}{mid_mask_psnr}{25.02}{0.12}{3}
\resultdef{baselines/jeep_C_ed3dgs30k-posefix-drop10}{mid_mask_ssim}{0.714}{0.005}{3}
\resultdef{baselines/jeep_C_ed3dgs30k-posefix-drop10}{mid_psnr}{30.22}{0.07}{3}
\resultdef{baselines/jeep_C_ed3dgs30k-posefix-drop10}{mid_ssim}{0.877}{0.001}{3}
\resultdef{baselines/jeep_C_ed3dgs30k-posefix-drop10}{n_dynamic}{15497}{2027}{3}
\resultdef{baselines/jeep_C_ed3dgs30k-posefix-drop10}{n_static}{123920}{1052}{3}
\resultdef{baselines/jeep_C_ed3dgs30k-posefix-drop10}{psnr}{30.68}{0.06}{3}
\resultdef{baselines/jeep_C_ed3dgs30k-posefix-drop10}{ssim}{0.881}{0.001}{3}
\resultdef{baselines/jeep_C_ed3dgs30k-posefix-drop10}{train_minutes}{36}{3}{3}
\resultdef{baselines/jeep_C_ed3dgs30k-posefixtr}{iter_ms_p50}{72}{12}{3}
\resultdef{baselines/jeep_C_ed3dgs30k-posefixtr}{iter_ms_p95}{93}{3}{3}
\resultdef{baselines/jeep_C_ed3dgs30k-posefixtr}{lpips}{0.082}{0.003}{3}
\resultdef{baselines/jeep_C_ed3dgs30k-posefixtr}{mask_lpips}{0.179}{0.015}{3}
\resultdef{baselines/jeep_C_ed3dgs30k-posefixtr}{mask_psnr}{24.21}{0.03}{3}
\resultdef{baselines/jeep_C_ed3dgs30k-posefixtr}{mask_ssim}{0.690}{0.003}{3}
\resultdef{baselines/jeep_C_ed3dgs30k-posefixtr}{mid_lpips}{0.085}{0.002}{3}
\resultdef{baselines/jeep_C_ed3dgs30k-posefixtr}{mid_mask_lpips}{0.190}{0.012}{3}
\resultdef{baselines/jeep_C_ed3dgs30k-posefixtr}{mid_mask_psnr}{23.58}{0.07}{3}
\resultdef{baselines/jeep_C_ed3dgs30k-posefixtr}{mid_mask_ssim}{0.672}{0.000}{3}
\resultdef{baselines/jeep_C_ed3dgs30k-posefixtr}{mid_psnr}{28.80}{0.15}{3}
\resultdef{baselines/jeep_C_ed3dgs30k-posefixtr}{mid_ssim}{0.859}{0.002}{3}
\resultdef{baselines/jeep_C_ed3dgs30k-posefixtr}{n_dynamic}{17483}{9295}{3}
\resultdef{baselines/jeep_C_ed3dgs30k-posefixtr}{n_static}{124007}{15062}{3}
\resultdef{baselines/jeep_C_ed3dgs30k-posefixtr}{psnr}{29.30}{0.05}{3}
\resultdef{baselines/jeep_C_ed3dgs30k-posefixtr}{ssim}{0.865}{0.001}{3}
\resultdef{baselines/jeep_C_ed3dgs30k-posefixtr}{train_minutes}{34}{3}{3}
\resultdef{baselines/jeep_C_ed3dgs30k-posefixtr-drop10}{iter_ms_p50}{78}{11}{3}
\resultdef{baselines/jeep_C_ed3dgs30k-posefixtr-drop10}{iter_ms_p95}{101}{12}{3}
\resultdef{baselines/jeep_C_ed3dgs30k-posefixtr-drop10}{lpips}{0.089}{0.001}{3}
\resultdef{baselines/jeep_C_ed3dgs30k-posefixtr-drop10}{mask_lpips}{0.203}{0.003}{3}
\resultdef{baselines/jeep_C_ed3dgs30k-posefixtr-drop10}{mask_psnr}{23.78}{0.04}{3}
\resultdef{baselines/jeep_C_ed3dgs30k-posefixtr-drop10}{mask_ssim}{0.682}{0.001}{3}
\resultdef{baselines/jeep_C_ed3dgs30k-posefixtr-drop10}{mid_lpips}{0.091}{0.001}{3}
\resultdef{baselines/jeep_C_ed3dgs30k-posefixtr-drop10}{mid_mask_lpips}{0.213}{0.002}{3}
\resultdef{baselines/jeep_C_ed3dgs30k-posefixtr-drop10}{mid_mask_psnr}{23.17}{0.01}{3}
\resultdef{baselines/jeep_C_ed3dgs30k-posefixtr-drop10}{mid_mask_ssim}{0.663}{0.000}{3}
\resultdef{baselines/jeep_C_ed3dgs30k-posefixtr-drop10}{mid_psnr}{28.53}{0.07}{3}
\resultdef{baselines/jeep_C_ed3dgs30k-posefixtr-drop10}{mid_ssim}{0.858}{0.001}{3}
\resultdef{baselines/jeep_C_ed3dgs30k-posefixtr-drop10}{n_dynamic}{13885}{3923}{3}
\resultdef{baselines/jeep_C_ed3dgs30k-posefixtr-drop10}{n_static}{134118}{7550}{3}
\resultdef{baselines/jeep_C_ed3dgs30k-posefixtr-drop10}{psnr}{28.99}{0.02}{3}
\resultdef{baselines/jeep_C_ed3dgs30k-posefixtr-drop10}{ssim}{0.864}{0.000}{3}
\resultdef{baselines/jeep_C_ed3dgs30k-posefixtr-drop10}{train_minutes}{36}{4}{3}
\resultdef{baselines/jeep_C_ed3dgs50k}{iter_ms_p50}{54}{4}{3}
\resultdef{baselines/jeep_C_ed3dgs50k}{iter_ms_p95}{90}{2}{3}
\resultdef{baselines/jeep_C_ed3dgs50k}{lpips}{0.088}{0.004}{3}
\resultdef{baselines/jeep_C_ed3dgs50k}{mask_lpips}{0.210}{0.020}{3}
\resultdef{baselines/jeep_C_ed3dgs50k}{mask_psnr}{24.43}{0.33}{3}
\resultdef{baselines/jeep_C_ed3dgs50k}{mask_ssim}{0.687}{0.010}{3}
\resultdef{baselines/jeep_C_ed3dgs50k}{mid_lpips}{0.091}{0.003}{3}
\resultdef{baselines/jeep_C_ed3dgs50k}{mid_mask_lpips}{0.218}{0.020}{3}
\resultdef{baselines/jeep_C_ed3dgs50k}{mid_mask_psnr}{24.01}{0.31}{3}
\resultdef{baselines/jeep_C_ed3dgs50k}{mid_mask_ssim}{0.672}{0.010}{3}
\resultdef{baselines/jeep_C_ed3dgs50k}{mid_psnr}{29.05}{0.08}{3}
\resultdef{baselines/jeep_C_ed3dgs50k}{mid_ssim}{0.859}{0.001}{3}
\resultdef{baselines/jeep_C_ed3dgs50k}{n_dynamic}{3567}{855}{3}
\resultdef{baselines/jeep_C_ed3dgs50k}{n_static}{187395}{12090}{3}
\resultdef{baselines/jeep_C_ed3dgs50k}{psnr}{29.46}{0.09}{3}
\resultdef{baselines/jeep_C_ed3dgs50k}{ssim}{0.864}{0.001}{3}
\resultdef{baselines/jeep_C_ed3dgs50k}{train_minutes}{52}{2}{3}
\resultdef{baselines/jeep_C_edmcgs40k}{iter_ms_p50}{29}{6}{3}
\resultdef{baselines/jeep_C_edmcgs40k}{iter_ms_p95}{84}{32}{3}
\resultdef{baselines/jeep_C_edmcgs40k}{lpips}{0.132}{0.006}{3}
\resultdef{baselines/jeep_C_edmcgs40k}{mask_lpips}{0.356}{0.018}{3}
\resultdef{baselines/jeep_C_edmcgs40k}{mask_psnr}{21.56}{0.49}{3}
\resultdef{baselines/jeep_C_edmcgs40k}{mask_ssim}{0.610}{0.013}{3}
\resultdef{baselines/jeep_C_edmcgs40k}{mid_lpips}{0.134}{0.007}{3}
\resultdef{baselines/jeep_C_edmcgs40k}{mid_mask_lpips}{0.364}{0.020}{3}
\resultdef{baselines/jeep_C_edmcgs40k}{mid_mask_psnr}{21.02}{0.55}{3}
\resultdef{baselines/jeep_C_edmcgs40k}{mid_mask_ssim}{0.595}{0.015}{3}
\resultdef{baselines/jeep_C_edmcgs40k}{mid_psnr}{26.89}{0.40}{3}
\resultdef{baselines/jeep_C_edmcgs40k}{mid_ssim}{0.846}{0.005}{3}
\resultdef{baselines/jeep_C_edmcgs40k}{n_dynamic}{8132}{527}{3}
\resultdef{baselines/jeep_C_edmcgs40k}{n_static}{0}{0}{3}
\resultdef{baselines/jeep_C_edmcgs40k}{psnr}{27.51}{0.32}{3}
\resultdef{baselines/jeep_C_edmcgs40k}{ssim}{0.852}{0.004}{3}
\resultdef{baselines/jeep_C_edmcgs40k}{train_minutes}{24}{6}{3}
\resultdef{baselines/jeep_C_edmcgs40k-markov}{iter_ms_p50}{31}{5}{3}
\resultdef{baselines/jeep_C_edmcgs40k-markov}{iter_ms_p95}{94}{34}{3}
\resultdef{baselines/jeep_C_edmcgs40k-markov}{lpips}{0.143}{0.026}{3}
\resultdef{baselines/jeep_C_edmcgs40k-markov}{mask_lpips}{0.377}{0.045}{3}
\resultdef{baselines/jeep_C_edmcgs40k-markov}{mask_psnr}{21.23}{0.74}{3}
\resultdef{baselines/jeep_C_edmcgs40k-markov}{mask_ssim}{0.598}{0.028}{3}
\resultdef{baselines/jeep_C_edmcgs40k-markov}{mid_lpips}{0.146}{0.026}{3}
\resultdef{baselines/jeep_C_edmcgs40k-markov}{mid_mask_lpips}{0.385}{0.044}{3}
\resultdef{baselines/jeep_C_edmcgs40k-markov}{mid_mask_psnr}{20.67}{0.75}{3}
\resultdef{baselines/jeep_C_edmcgs40k-markov}{mid_mask_ssim}{0.582}{0.029}{3}
\resultdef{baselines/jeep_C_edmcgs40k-markov}{mid_psnr}{26.66}{1.18}{3}
\resultdef{baselines/jeep_C_edmcgs40k-markov}{mid_ssim}{0.842}{0.013}{3}
\resultdef{baselines/jeep_C_edmcgs40k-markov}{n_dynamic}{7852}{1566}{3}
\resultdef{baselines/jeep_C_edmcgs40k-markov}{n_static}{0}{0}{3}
\resultdef{baselines/jeep_C_edmcgs40k-markov}{psnr}{27.24}{1.18}{3}
\resultdef{baselines/jeep_C_edmcgs40k-markov}{ssim}{0.847}{0.012}{3}
\resultdef{baselines/jeep_C_edmcgs40k-markov}{train_minutes}{26}{5}{3}
\resultdef{baselines/sunflower_A_ed3dgs30k}{iter_ms_p50}{52}{10}{3}
\resultdef{baselines/sunflower_A_ed3dgs30k}{iter_ms_p95}{76}{23}{3}
\resultdef{baselines/sunflower_A_ed3dgs30k}{lpips}{0.080}{0.003}{3}
\resultdef{baselines/sunflower_A_ed3dgs30k}{mask_lpips}{0.166}{0.008}{3}
\resultdef{baselines/sunflower_A_ed3dgs30k}{mask_psnr}{21.01}{0.25}{3}
\resultdef{baselines/sunflower_A_ed3dgs30k}{mask_ssim}{0.726}{0.004}{3}
\resultdef{baselines/sunflower_A_ed3dgs30k}{mid_lpips}{0.080}{0.003}{3}
\resultdef{baselines/sunflower_A_ed3dgs30k}{mid_mask_lpips}{0.166}{0.008}{3}
\resultdef{baselines/sunflower_A_ed3dgs30k}{mid_mask_psnr}{21.03}{0.25}{3}
\resultdef{baselines/sunflower_A_ed3dgs30k}{mid_mask_ssim}{0.727}{0.004}{3}
\resultdef{baselines/sunflower_A_ed3dgs30k}{mid_psnr}{28.83}{0.21}{3}
\resultdef{baselines/sunflower_A_ed3dgs30k}{mid_ssim}{0.894}{0.001}{3}
\resultdef{baselines/sunflower_A_ed3dgs30k}{n_dynamic}{2583}{408}{3}
\resultdef{baselines/sunflower_A_ed3dgs30k}{n_static}{170223}{8570}{3}
\resultdef{baselines/sunflower_A_ed3dgs30k}{psnr}{28.82}{0.21}{3}
\resultdef{baselines/sunflower_A_ed3dgs30k}{ssim}{0.894}{0.001}{3}
\resultdef{baselines/sunflower_A_ed3dgs30k}{train_minutes}{29}{6}{3}
\resultdef{baselines/sunflower_B_ed3dgs30k}{iter_ms_p50}{74}{5}{3}
\resultdef{baselines/sunflower_B_ed3dgs30k}{iter_ms_p95}{97}{10}{3}
\resultdef{baselines/sunflower_B_ed3dgs30k}{lpips}{0.085}{0.001}{3}
\resultdef{baselines/sunflower_B_ed3dgs30k}{mask_lpips}{0.167}{0.001}{3}
\resultdef{baselines/sunflower_B_ed3dgs30k}{mask_psnr}{20.49}{0.04}{3}
\resultdef{baselines/sunflower_B_ed3dgs30k}{mask_ssim}{0.703}{0.001}{3}
\resultdef{baselines/sunflower_B_ed3dgs30k}{mid_lpips}{0.089}{0.001}{3}
\resultdef{baselines/sunflower_B_ed3dgs30k}{mid_mask_lpips}{0.171}{0.001}{3}
\resultdef{baselines/sunflower_B_ed3dgs30k}{mid_mask_psnr}{20.26}{0.07}{3}
\resultdef{baselines/sunflower_B_ed3dgs30k}{mid_mask_ssim}{0.697}{0.001}{3}
\resultdef{baselines/sunflower_B_ed3dgs30k}{mid_psnr}{28.00}{0.04}{3}
\resultdef{baselines/sunflower_B_ed3dgs30k}{mid_ssim}{0.886}{0.000}{3}
\resultdef{baselines/sunflower_B_ed3dgs30k}{n_dynamic}{1887}{558}{3}
\resultdef{baselines/sunflower_B_ed3dgs30k}{n_static}{209383}{4729}{3}
\resultdef{baselines/sunflower_B_ed3dgs30k}{psnr}{28.22}{0.02}{3}
\resultdef{baselines/sunflower_B_ed3dgs30k}{ssim}{0.888}{0.000}{3}
\resultdef{baselines/sunflower_B_ed3dgs30k}{train_minutes}{35}{3}{3}
\resultdef{baselines/sunflower_B_ed3dgs30k-drop10}{iter_ms_p50}{59}{4}{3}
\resultdef{baselines/sunflower_B_ed3dgs30k-drop10}{iter_ms_p95}{87}{6}{3}
\resultdef{baselines/sunflower_B_ed3dgs30k-drop10}{lpips}{0.090}{0.002}{3}
\resultdef{baselines/sunflower_B_ed3dgs30k-drop10}{mask_lpips}{0.170}{0.002}{3}
\resultdef{baselines/sunflower_B_ed3dgs30k-drop10}{mask_psnr}{20.43}{0.13}{3}
\resultdef{baselines/sunflower_B_ed3dgs30k-drop10}{mask_ssim}{0.700}{0.002}{3}
\resultdef{baselines/sunflower_B_ed3dgs30k-drop10}{mid_lpips}{0.093}{0.002}{3}
\resultdef{baselines/sunflower_B_ed3dgs30k-drop10}{mid_mask_lpips}{0.174}{0.000}{3}
\resultdef{baselines/sunflower_B_ed3dgs30k-drop10}{mid_mask_psnr}{20.21}{0.12}{3}
\resultdef{baselines/sunflower_B_ed3dgs30k-drop10}{mid_mask_ssim}{0.693}{0.002}{3}
\resultdef{baselines/sunflower_B_ed3dgs30k-drop10}{mid_psnr}{27.87}{0.11}{3}
\resultdef{baselines/sunflower_B_ed3dgs30k-drop10}{mid_ssim}{0.885}{0.000}{3}
\resultdef{baselines/sunflower_B_ed3dgs30k-drop10}{n_dynamic}{2245}{533}{3}
\resultdef{baselines/sunflower_B_ed3dgs30k-drop10}{n_static}{204480}{4993}{3}
\resultdef{baselines/sunflower_B_ed3dgs30k-drop10}{psnr}{28.08}{0.10}{3}
\resultdef{baselines/sunflower_B_ed3dgs30k-drop10}{ssim}{0.886}{0.000}{3}
\resultdef{baselines/sunflower_B_ed3dgs30k-drop10}{train_minutes}{31}{2}{3}
\resultdef{baselines/sunflower_B_ed3dgs50k}{iter_ms_p50}{56}{4}{3}
\resultdef{baselines/sunflower_B_ed3dgs50k}{iter_ms_p95}{88}{8}{3}
\resultdef{baselines/sunflower_B_ed3dgs50k}{lpips}{0.085}{0.002}{3}
\resultdef{baselines/sunflower_B_ed3dgs50k}{mask_lpips}{0.166}{0.004}{3}
\resultdef{baselines/sunflower_B_ed3dgs50k}{mask_psnr}{20.49}{0.13}{3}
\resultdef{baselines/sunflower_B_ed3dgs50k}{mask_ssim}{0.699}{0.003}{3}
\resultdef{baselines/sunflower_B_ed3dgs50k}{mid_lpips}{0.090}{0.002}{3}
\resultdef{baselines/sunflower_B_ed3dgs50k}{mid_mask_lpips}{0.173}{0.003}{3}
\resultdef{baselines/sunflower_B_ed3dgs50k}{mid_mask_psnr}{20.23}{0.13}{3}
\resultdef{baselines/sunflower_B_ed3dgs50k}{mid_mask_ssim}{0.693}{0.003}{3}
\resultdef{baselines/sunflower_B_ed3dgs50k}{mid_psnr}{27.92}{0.10}{3}
\resultdef{baselines/sunflower_B_ed3dgs50k}{mid_ssim}{0.884}{0.001}{3}
\resultdef{baselines/sunflower_B_ed3dgs50k}{n_dynamic}{1494}{583}{3}
\resultdef{baselines/sunflower_B_ed3dgs50k}{n_static}{242909}{6880}{3}
\resultdef{baselines/sunflower_B_ed3dgs50k}{psnr}{28.18}{0.12}{3}
\resultdef{baselines/sunflower_B_ed3dgs50k}{ssim}{0.886}{0.001}{3}
\resultdef{baselines/sunflower_B_ed3dgs50k}{train_minutes}{52}{4}{3}
\resultdef{baselines/sunflower_B_edmcgs40k}{iter_ms_p50}{23}{0}{3}
\resultdef{baselines/sunflower_B_edmcgs40k}{iter_ms_p95}{49}{2}{3}
\resultdef{baselines/sunflower_B_edmcgs40k}{lpips}{0.091}{0.027}{3}
\resultdef{baselines/sunflower_B_edmcgs40k}{mask_lpips}{0.144}{0.040}{3}
\resultdef{baselines/sunflower_B_edmcgs40k}{mask_psnr}{22.19}{0.97}{3}
\resultdef{baselines/sunflower_B_edmcgs40k}{mask_ssim}{0.738}{0.017}{3}
\resultdef{baselines/sunflower_B_edmcgs40k}{mid_lpips}{0.092}{0.027}{3}
\resultdef{baselines/sunflower_B_edmcgs40k}{mid_mask_lpips}{0.146}{0.039}{3}
\resultdef{baselines/sunflower_B_edmcgs40k}{mid_mask_psnr}{21.78}{0.87}{3}
\resultdef{baselines/sunflower_B_edmcgs40k}{mid_mask_ssim}{0.730}{0.015}{3}
\resultdef{baselines/sunflower_B_edmcgs40k}{mid_psnr}{28.57}{1.06}{3}
\resultdef{baselines/sunflower_B_edmcgs40k}{mid_ssim}{0.879}{0.011}{3}
\resultdef{baselines/sunflower_B_edmcgs40k}{n_dynamic}{8161}{1609}{3}
\resultdef{baselines/sunflower_B_edmcgs40k}{n_static}{0}{0}{3}
\resultdef{baselines/sunflower_B_edmcgs40k}{psnr}{28.81}{1.14}{3}
\resultdef{baselines/sunflower_B_edmcgs40k}{ssim}{0.880}{0.011}{3}
\resultdef{baselines/sunflower_B_edmcgs40k}{train_minutes}{18}{0}{3}
\resultdef{baselines/sunflower_B_edmcgs40k-markov}{iter_ms_p50}{23}{2}{3}
\resultdef{baselines/sunflower_B_edmcgs40k-markov}{iter_ms_p95}{52}{5}{3}
\resultdef{baselines/sunflower_B_edmcgs40k-markov}{lpips}{0.113}{0.022}{3}
\resultdef{baselines/sunflower_B_edmcgs40k-markov}{mask_lpips}{0.189}{0.034}{3}
\resultdef{baselines/sunflower_B_edmcgs40k-markov}{mask_psnr}{20.64}{0.55}{3}
\resultdef{baselines/sunflower_B_edmcgs40k-markov}{mask_ssim}{0.709}{0.006}{3}
\resultdef{baselines/sunflower_B_edmcgs40k-markov}{mid_lpips}{0.113}{0.021}{3}
\resultdef{baselines/sunflower_B_edmcgs40k-markov}{mid_mask_lpips}{0.190}{0.034}{3}
\resultdef{baselines/sunflower_B_edmcgs40k-markov}{mid_mask_psnr}{20.38}{0.45}{3}
\resultdef{baselines/sunflower_B_edmcgs40k-markov}{mid_mask_ssim}{0.703}{0.004}{3}
\resultdef{baselines/sunflower_B_edmcgs40k-markov}{mid_psnr}{27.40}{0.71}{3}
\resultdef{baselines/sunflower_B_edmcgs40k-markov}{mid_ssim}{0.871}{0.008}{3}
\resultdef{baselines/sunflower_B_edmcgs40k-markov}{n_dynamic}{7579}{773}{3}
\resultdef{baselines/sunflower_B_edmcgs40k-markov}{n_static}{0}{0}{3}
\resultdef{baselines/sunflower_B_edmcgs40k-markov}{psnr}{27.55}{0.77}{3}
\resultdef{baselines/sunflower_B_edmcgs40k-markov}{ssim}{0.871}{0.008}{3}
\resultdef{baselines/sunflower_B_edmcgs40k-markov}{train_minutes}{18}{1}{3}
\resultdef{baselines/sunflower_C_ed3dgs30k}{iter_ms_p50}{85}{34}{3}
\resultdef{baselines/sunflower_C_ed3dgs30k}{iter_ms_p95}{149}{47}{3}
\resultdef{baselines/sunflower_C_ed3dgs30k}{lpips}{0.109}{0.003}{3}
\resultdef{baselines/sunflower_C_ed3dgs30k}{mask_lpips}{0.204}{0.003}{3}
\resultdef{baselines/sunflower_C_ed3dgs30k}{mask_psnr}{19.93}{0.10}{3}
\resultdef{baselines/sunflower_C_ed3dgs30k}{mask_ssim}{0.683}{0.002}{3}
\resultdef{baselines/sunflower_C_ed3dgs30k}{mid_lpips}{0.117}{0.002}{3}
\resultdef{baselines/sunflower_C_ed3dgs30k}{mid_mask_lpips}{0.214}{0.005}{3}
\resultdef{baselines/sunflower_C_ed3dgs30k}{mid_mask_psnr}{20.04}{0.07}{3}
\resultdef{baselines/sunflower_C_ed3dgs30k}{mid_mask_ssim}{0.692}{0.002}{3}
\resultdef{baselines/sunflower_C_ed3dgs30k}{mid_psnr}{27.19}{0.02}{3}
\resultdef{baselines/sunflower_C_ed3dgs30k}{mid_ssim}{0.876}{0.001}{3}
\resultdef{baselines/sunflower_C_ed3dgs30k}{n_dynamic}{1302}{381}{3}
\resultdef{baselines/sunflower_C_ed3dgs30k}{n_static}{260306}{11117}{3}
\resultdef{baselines/sunflower_C_ed3dgs30k}{psnr}{27.21}{0.13}{3}
\resultdef{baselines/sunflower_C_ed3dgs30k}{ssim}{0.877}{0.001}{3}
\resultdef{baselines/sunflower_C_ed3dgs30k}{train_minutes}{52}{16}{3}
\resultdef{baselines/sunflower_C_ed3dgs30k-drop10}{iter_ms_p50}{64}{3}{3}
\resultdef{baselines/sunflower_C_ed3dgs30k-drop10}{iter_ms_p95}{92}{4}{3}
\resultdef{baselines/sunflower_C_ed3dgs30k-drop10}{lpips}{0.111}{0.002}{3}
\resultdef{baselines/sunflower_C_ed3dgs30k-drop10}{mask_lpips}{0.202}{0.003}{3}
\resultdef{baselines/sunflower_C_ed3dgs30k-drop10}{mask_psnr}{19.77}{0.11}{3}
\resultdef{baselines/sunflower_C_ed3dgs30k-drop10}{mask_ssim}{0.677}{0.003}{3}
\resultdef{baselines/sunflower_C_ed3dgs30k-drop10}{mid_lpips}{0.120}{0.004}{3}
\resultdef{baselines/sunflower_C_ed3dgs30k-drop10}{mid_mask_lpips}{0.212}{0.005}{3}
\resultdef{baselines/sunflower_C_ed3dgs30k-drop10}{mid_mask_psnr}{19.77}{0.11}{3}
\resultdef{baselines/sunflower_C_ed3dgs30k-drop10}{mid_mask_ssim}{0.685}{0.003}{3}
\resultdef{baselines/sunflower_C_ed3dgs30k-drop10}{mid_psnr}{26.88}{0.06}{3}
\resultdef{baselines/sunflower_C_ed3dgs30k-drop10}{mid_ssim}{0.874}{0.001}{3}
\resultdef{baselines/sunflower_C_ed3dgs30k-drop10}{n_dynamic}{834}{832}{3}
\resultdef{baselines/sunflower_C_ed3dgs30k-drop10}{n_static}{254100}{1723}{3}
\resultdef{baselines/sunflower_C_ed3dgs30k-drop10}{psnr}{27.02}{0.04}{3}
\resultdef{baselines/sunflower_C_ed3dgs30k-drop10}{ssim}{0.875}{0.001}{3}
\resultdef{baselines/sunflower_C_ed3dgs30k-drop10}{train_minutes}{32}{0}{3}
\resultdef{baselines/sunflower_C_ed3dgs50k}{iter_ms_p50}{55}{3}{3}
\resultdef{baselines/sunflower_C_ed3dgs50k}{iter_ms_p95}{85}{4}{3}
\resultdef{baselines/sunflower_C_ed3dgs50k}{lpips}{0.112}{0.002}{3}
\resultdef{baselines/sunflower_C_ed3dgs50k}{mask_lpips}{0.208}{0.003}{3}
\resultdef{baselines/sunflower_C_ed3dgs50k}{mask_psnr}{19.86}{0.06}{3}
\resultdef{baselines/sunflower_C_ed3dgs50k}{mask_ssim}{0.676}{0.003}{3}
\resultdef{baselines/sunflower_C_ed3dgs50k}{mid_lpips}{0.124}{0.002}{3}
\resultdef{baselines/sunflower_C_ed3dgs50k}{mid_mask_lpips}{0.221}{0.005}{3}
\resultdef{baselines/sunflower_C_ed3dgs50k}{mid_mask_psnr}{19.92}{0.11}{3}
\resultdef{baselines/sunflower_C_ed3dgs50k}{mid_mask_ssim}{0.683}{0.003}{3}
\resultdef{baselines/sunflower_C_ed3dgs50k}{mid_psnr}{27.03}{0.08}{3}
\resultdef{baselines/sunflower_C_ed3dgs50k}{mid_ssim}{0.872}{0.001}{3}
\resultdef{baselines/sunflower_C_ed3dgs50k}{n_dynamic}{956}{1468}{3}
\resultdef{baselines/sunflower_C_ed3dgs50k}{n_static}{288617}{22430}{3}
\resultdef{baselines/sunflower_C_ed3dgs50k}{psnr}{27.14}{0.07}{3}
\resultdef{baselines/sunflower_C_ed3dgs50k}{ssim}{0.873}{0.001}{3}
\resultdef{baselines/sunflower_C_ed3dgs50k}{train_minutes}{51}{3}{3}
\resultdef{baselines/sunflower_C_edmcgs40k}{iter_ms_p50}{25}{7}{3}
\resultdef{baselines/sunflower_C_edmcgs40k}{iter_ms_p95}{82}{20}{3}
\resultdef{baselines/sunflower_C_edmcgs40k}{lpips}{0.097}{0.013}{3}
\resultdef{baselines/sunflower_C_edmcgs40k}{mask_lpips}{0.168}{0.028}{3}
\resultdef{baselines/sunflower_C_edmcgs40k}{mask_psnr}{20.20}{0.32}{3}
\resultdef{baselines/sunflower_C_edmcgs40k}{mask_ssim}{0.689}{0.004}{3}
\resultdef{baselines/sunflower_C_edmcgs40k}{mid_lpips}{0.103}{0.012}{3}
\resultdef{baselines/sunflower_C_edmcgs40k}{mid_mask_lpips}{0.184}{0.027}{3}
\resultdef{baselines/sunflower_C_edmcgs40k}{mid_mask_psnr}{19.22}{0.23}{3}
\resultdef{baselines/sunflower_C_edmcgs40k}{mid_mask_ssim}{0.673}{0.005}{3}
\resultdef{baselines/sunflower_C_edmcgs40k}{mid_psnr}{26.82}{0.31}{3}
\resultdef{baselines/sunflower_C_edmcgs40k}{mid_ssim}{0.872}{0.005}{3}
\resultdef{baselines/sunflower_C_edmcgs40k}{n_dynamic}{7881}{797}{3}
\resultdef{baselines/sunflower_C_edmcgs40k}{n_static}{0}{0}{3}
\resultdef{baselines/sunflower_C_edmcgs40k}{psnr}{27.54}{0.35}{3}
\resultdef{baselines/sunflower_C_edmcgs40k}{ssim}{0.874}{0.005}{3}
\resultdef{baselines/sunflower_C_edmcgs40k}{train_minutes}{22}{5}{3}
\resultdef{baselines/sunflower_C_edmcgs40k-markov}{iter_ms_p50}{33}{2}{3}
\resultdef{baselines/sunflower_C_edmcgs40k-markov}{iter_ms_p95}{121}{12}{3}
\resultdef{baselines/sunflower_C_edmcgs40k-markov}{lpips}{0.104}{0.012}{3}
\resultdef{baselines/sunflower_C_edmcgs40k-markov}{mask_lpips}{0.174}{0.017}{3}
\resultdef{baselines/sunflower_C_edmcgs40k-markov}{mask_psnr}{19.97}{0.11}{3}
\resultdef{baselines/sunflower_C_edmcgs40k-markov}{mask_ssim}{0.685}{0.002}{3}
\resultdef{baselines/sunflower_C_edmcgs40k-markov}{mid_lpips}{0.109}{0.012}{3}
\resultdef{baselines/sunflower_C_edmcgs40k-markov}{mid_mask_lpips}{0.188}{0.017}{3}
\resultdef{baselines/sunflower_C_edmcgs40k-markov}{mid_mask_psnr}{19.10}{0.04}{3}
\resultdef{baselines/sunflower_C_edmcgs40k-markov}{mid_mask_ssim}{0.671}{0.004}{3}
\resultdef{baselines/sunflower_C_edmcgs40k-markov}{mid_psnr}{26.64}{0.27}{3}
\resultdef{baselines/sunflower_C_edmcgs40k-markov}{mid_ssim}{0.868}{0.006}{3}
\resultdef{baselines/sunflower_C_edmcgs40k-markov}{n_dynamic}{8228}{1362}{3}
\resultdef{baselines/sunflower_C_edmcgs40k-markov}{n_static}{0}{0}{3}
\resultdef{baselines/sunflower_C_edmcgs40k-markov}{psnr}{27.27}{0.28}{3}
\resultdef{baselines/sunflower_C_edmcgs40k-markov}{ssim}{0.871}{0.006}{3}
\resultdef{baselines/sunflower_C_edmcgs40k-markov}{train_minutes}{29}{2}{3}
\resultdef{bgsep/bird_C_bgsep_B0}{iter_ms_p50}{172}{}{1}
\resultdef{bgsep/bird_C_bgsep_B0}{iter_ms_p95}{205}{}{1}
\resultdef{bgsep/bird_C_bgsep_B0}{lpips}{0.058}{}{1}
\resultdef{bgsep/bird_C_bgsep_B0}{mask_lpips}{0.124}{}{1}
\resultdef{bgsep/bird_C_bgsep_B0}{mask_psnr}{26.06}{}{1}
\resultdef{bgsep/bird_C_bgsep_B0}{mask_ssim}{0.747}{}{1}
\resultdef{bgsep/bird_C_bgsep_B0}{mid_lpips}{0.067}{}{1}
\resultdef{bgsep/bird_C_bgsep_B0}{mid_mask_lpips}{0.153}{}{1}
\resultdef{bgsep/bird_C_bgsep_B0}{mid_mask_psnr}{24.47}{}{1}
\resultdef{bgsep/bird_C_bgsep_B0}{mid_mask_ssim}{0.719}{}{1}
\resultdef{bgsep/bird_C_bgsep_B0}{mid_psnr}{31.60}{}{1}
\resultdef{bgsep/bird_C_bgsep_B0}{mid_ssim}{0.896}{}{1}
\resultdef{bgsep/bird_C_bgsep_B0}{n_dynamic}{26552}{}{1}
\resultdef{bgsep/bird_C_bgsep_B0}{n_static}{40438}{}{1}
\resultdef{bgsep/bird_C_bgsep_B0}{psnr}{32.78}{}{1}
\resultdef{bgsep/bird_C_bgsep_B0}{sensor_c_neg}{0.104}{}{1}
\resultdef{bgsep/bird_C_bgsep_B0}{sensor_c_pos}{0.101}{}{1}
\resultdef{bgsep/bird_C_bgsep_B0}{sensor_warp_max_dev}{0.257}{}{1}
\resultdef{bgsep/bird_C_bgsep_B0}{ssim}{0.900}{}{1}
\resultdef{bgsep/bird_C_bgsep_B0}{train_minutes}{76}{}{1}
\resultdef{bgsep/bird_C_bgsep_B1e}{iter_ms_p50}{186}{}{1}
\resultdef{bgsep/bird_C_bgsep_B1e}{iter_ms_p95}{223}{}{1}
\resultdef{bgsep/bird_C_bgsep_B1e}{lpips}{0.058}{}{1}
\resultdef{bgsep/bird_C_bgsep_B1e}{mask_lpips}{0.124}{}{1}
\resultdef{bgsep/bird_C_bgsep_B1e}{mask_psnr}{25.88}{}{1}
\resultdef{bgsep/bird_C_bgsep_B1e}{mask_ssim}{0.740}{}{1}
\resultdef{bgsep/bird_C_bgsep_B1e}{mid_lpips}{0.067}{}{1}
\resultdef{bgsep/bird_C_bgsep_B1e}{mid_mask_lpips}{0.150}{}{1}
\resultdef{bgsep/bird_C_bgsep_B1e}{mid_mask_psnr}{24.57}{}{1}
\resultdef{bgsep/bird_C_bgsep_B1e}{mid_mask_ssim}{0.717}{}{1}
\resultdef{bgsep/bird_C_bgsep_B1e}{mid_psnr}{31.57}{}{1}
\resultdef{bgsep/bird_C_bgsep_B1e}{mid_ssim}{0.894}{}{1}
\resultdef{bgsep/bird_C_bgsep_B1e}{n_dynamic}{27194}{}{1}
\resultdef{bgsep/bird_C_bgsep_B1e}{n_static}{76222}{}{1}
\resultdef{bgsep/bird_C_bgsep_B1e}{psnr}{32.61}{}{1}
\resultdef{bgsep/bird_C_bgsep_B1e}{sensor_c_neg}{0.104}{}{1}
\resultdef{bgsep/bird_C_bgsep_B1e}{sensor_c_pos}{0.102}{}{1}
\resultdef{bgsep/bird_C_bgsep_B1e}{sensor_warp_max_dev}{0.257}{}{1}
\resultdef{bgsep/bird_C_bgsep_B1e}{ssim}{0.898}{}{1}
\resultdef{bgsep/bird_C_bgsep_B1e}{train_minutes}{82}{}{1}
\resultdef{bgsep/bird_C_bgsep_ctrl}{iter_ms_p50}{166}{}{1}
\resultdef{bgsep/bird_C_bgsep_ctrl}{iter_ms_p95}{201}{}{1}
\resultdef{bgsep/bird_C_bgsep_ctrl}{lpips}{0.056}{}{1}
\resultdef{bgsep/bird_C_bgsep_ctrl}{mask_lpips}{0.119}{}{1}
\resultdef{bgsep/bird_C_bgsep_ctrl}{mask_psnr}{25.98}{}{1}
\resultdef{bgsep/bird_C_bgsep_ctrl}{mask_ssim}{0.740}{}{1}
\resultdef{bgsep/bird_C_bgsep_ctrl}{mid_lpips}{0.065}{}{1}
\resultdef{bgsep/bird_C_bgsep_ctrl}{mid_mask_lpips}{0.146}{}{1}
\resultdef{bgsep/bird_C_bgsep_ctrl}{mid_mask_psnr}{24.46}{}{1}
\resultdef{bgsep/bird_C_bgsep_ctrl}{mid_mask_ssim}{0.715}{}{1}
\resultdef{bgsep/bird_C_bgsep_ctrl}{mid_psnr}{31.48}{}{1}
\resultdef{bgsep/bird_C_bgsep_ctrl}{mid_ssim}{0.892}{}{1}
\resultdef{bgsep/bird_C_bgsep_ctrl}{n_dynamic}{45042}{}{1}
\resultdef{bgsep/bird_C_bgsep_ctrl}{n_static}{60710}{}{1}
\resultdef{bgsep/bird_C_bgsep_ctrl}{psnr}{32.65}{}{1}
\resultdef{bgsep/bird_C_bgsep_ctrl}{sensor_c_neg}{0.105}{}{1}
\resultdef{bgsep/bird_C_bgsep_ctrl}{sensor_c_pos}{0.102}{}{1}
\resultdef{bgsep/bird_C_bgsep_ctrl}{sensor_warp_max_dev}{0.252}{}{1}
\resultdef{bgsep/bird_C_bgsep_ctrl}{ssim}{0.897}{}{1}
\resultdef{bgsep/bird_C_bgsep_ctrl}{train_minutes}{73}{}{1}
\resultdef{bgsep/bird_D_bgsep_B0}{iter_ms_p50}{175}{}{1}
\resultdef{bgsep/bird_D_bgsep_B0}{iter_ms_p95}{210}{}{1}
\resultdef{bgsep/bird_D_bgsep_B0}{lpips}{0.097}{}{1}
\resultdef{bgsep/bird_D_bgsep_B0}{mask_lpips}{0.202}{}{1}
\resultdef{bgsep/bird_D_bgsep_B0}{mask_psnr}{23.04}{}{1}
\resultdef{bgsep/bird_D_bgsep_B0}{mask_ssim}{0.684}{}{1}
\resultdef{bgsep/bird_D_bgsep_B0}{mid_lpips}{0.116}{}{1}
\resultdef{bgsep/bird_D_bgsep_B0}{mid_mask_lpips}{0.238}{}{1}
\resultdef{bgsep/bird_D_bgsep_B0}{mid_mask_psnr}{22.98}{}{1}
\resultdef{bgsep/bird_D_bgsep_B0}{mid_mask_ssim}{0.693}{}{1}
\resultdef{bgsep/bird_D_bgsep_B0}{mid_psnr}{28.88}{}{1}
\resultdef{bgsep/bird_D_bgsep_B0}{mid_ssim}{0.872}{}{1}
\resultdef{bgsep/bird_D_bgsep_B0}{n_dynamic}{62913}{}{1}
\resultdef{bgsep/bird_D_bgsep_B0}{n_static}{58661}{}{1}
\resultdef{bgsep/bird_D_bgsep_B0}{psnr}{29.64}{}{1}
\resultdef{bgsep/bird_D_bgsep_B0}{sensor_c_neg}{0.096}{}{1}
\resultdef{bgsep/bird_D_bgsep_B0}{sensor_c_pos}{0.095}{}{1}
\resultdef{bgsep/bird_D_bgsep_B0}{sensor_warp_max_dev}{0.304}{}{1}
\resultdef{bgsep/bird_D_bgsep_B0}{ssim}{0.877}{}{1}
\resultdef{bgsep/bird_D_bgsep_B0}{train_minutes}{77}{}{1}
\resultdef{bgsep/bird_D_bgsep_B1e}{iter_ms_p50}{186}{}{1}
\resultdef{bgsep/bird_D_bgsep_B1e}{iter_ms_p95}{222}{}{1}
\resultdef{bgsep/bird_D_bgsep_B1e}{lpips}{0.097}{}{1}
\resultdef{bgsep/bird_D_bgsep_B1e}{mask_lpips}{0.201}{}{1}
\resultdef{bgsep/bird_D_bgsep_B1e}{mask_psnr}{22.98}{}{1}
\resultdef{bgsep/bird_D_bgsep_B1e}{mask_ssim}{0.678}{}{1}
\resultdef{bgsep/bird_D_bgsep_B1e}{mid_lpips}{0.119}{}{1}
\resultdef{bgsep/bird_D_bgsep_B1e}{mid_mask_lpips}{0.237}{}{1}
\resultdef{bgsep/bird_D_bgsep_B1e}{mid_mask_psnr}{22.89}{}{1}
\resultdef{bgsep/bird_D_bgsep_B1e}{mid_mask_ssim}{0.685}{}{1}
\resultdef{bgsep/bird_D_bgsep_B1e}{mid_psnr}{28.74}{}{1}
\resultdef{bgsep/bird_D_bgsep_B1e}{mid_ssim}{0.866}{}{1}
\resultdef{bgsep/bird_D_bgsep_B1e}{n_dynamic}{57697}{}{1}
\resultdef{bgsep/bird_D_bgsep_B1e}{n_static}{116480}{}{1}
\resultdef{bgsep/bird_D_bgsep_B1e}{psnr}{29.43}{}{1}
\resultdef{bgsep/bird_D_bgsep_B1e}{sensor_c_neg}{0.096}{}{1}
\resultdef{bgsep/bird_D_bgsep_B1e}{sensor_c_pos}{0.095}{}{1}
\resultdef{bgsep/bird_D_bgsep_B1e}{sensor_warp_max_dev}{0.304}{}{1}
\resultdef{bgsep/bird_D_bgsep_B1e}{ssim}{0.873}{}{1}
\resultdef{bgsep/bird_D_bgsep_B1e}{train_minutes}{82}{}{1}
\resultdef{bgsep/bird_D_bgsep_ctrl}{iter_ms_p50}{169}{}{1}
\resultdef{bgsep/bird_D_bgsep_ctrl}{iter_ms_p95}{205}{}{1}
\resultdef{bgsep/bird_D_bgsep_ctrl}{lpips}{0.095}{}{1}
\resultdef{bgsep/bird_D_bgsep_ctrl}{mask_lpips}{0.196}{}{1}
\resultdef{bgsep/bird_D_bgsep_ctrl}{mask_psnr}{23.23}{}{1}
\resultdef{bgsep/bird_D_bgsep_ctrl}{mask_ssim}{0.676}{}{1}
\resultdef{bgsep/bird_D_bgsep_ctrl}{mid_lpips}{0.114}{}{1}
\resultdef{bgsep/bird_D_bgsep_ctrl}{mid_mask_lpips}{0.227}{}{1}
\resultdef{bgsep/bird_D_bgsep_ctrl}{mid_mask_psnr}{23.24}{}{1}
\resultdef{bgsep/bird_D_bgsep_ctrl}{mid_mask_ssim}{0.684}{}{1}
\resultdef{bgsep/bird_D_bgsep_ctrl}{mid_psnr}{29.13}{}{1}
\resultdef{bgsep/bird_D_bgsep_ctrl}{mid_ssim}{0.865}{}{1}
\resultdef{bgsep/bird_D_bgsep_ctrl}{n_dynamic}{63424}{}{1}
\resultdef{bgsep/bird_D_bgsep_ctrl}{n_static}{105745}{}{1}
\resultdef{bgsep/bird_D_bgsep_ctrl}{psnr}{29.81}{}{1}
\resultdef{bgsep/bird_D_bgsep_ctrl}{sensor_c_neg}{0.097}{}{1}
\resultdef{bgsep/bird_D_bgsep_ctrl}{sensor_c_pos}{0.095}{}{1}
\resultdef{bgsep/bird_D_bgsep_ctrl}{sensor_warp_max_dev}{0.298}{}{1}
\resultdef{bgsep/bird_D_bgsep_ctrl}{ssim}{0.872}{}{1}
\resultdef{bgsep/bird_D_bgsep_ctrl}{train_minutes}{74}{}{1}
\resultdef{bgsep/excavator_C_bgsep_B0}{iter_ms_p50}{497}{}{1}
\resultdef{bgsep/excavator_C_bgsep_B0}{iter_ms_p95}{728}{}{1}
\resultdef{bgsep/excavator_C_bgsep_B0}{lpips}{0.069}{}{1}
\resultdef{bgsep/excavator_C_bgsep_B0}{mask_lpips}{0.099}{}{1}
\resultdef{bgsep/excavator_C_bgsep_B0}{mask_psnr}{27.12}{}{1}
\resultdef{bgsep/excavator_C_bgsep_B0}{mask_ssim}{0.822}{}{1}
\resultdef{bgsep/excavator_C_bgsep_B0}{mid_lpips}{0.077}{}{1}
\resultdef{bgsep/excavator_C_bgsep_B0}{mid_mask_lpips}{0.112}{}{1}
\resultdef{bgsep/excavator_C_bgsep_B0}{mid_mask_psnr}{26.21}{}{1}
\resultdef{bgsep/excavator_C_bgsep_B0}{mid_mask_ssim}{0.806}{}{1}
\resultdef{bgsep/excavator_C_bgsep_B0}{mid_psnr}{31.66}{}{1}
\resultdef{bgsep/excavator_C_bgsep_B0}{mid_ssim}{0.923}{}{1}
\resultdef{bgsep/excavator_C_bgsep_B0}{n_dynamic}{10302}{}{1}
\resultdef{bgsep/excavator_C_bgsep_B0}{n_static}{54723}{}{1}
\resultdef{bgsep/excavator_C_bgsep_B0}{psnr}{32.46}{}{1}
\resultdef{bgsep/excavator_C_bgsep_B0}{sensor_c_neg}{0.127}{}{1}
\resultdef{bgsep/excavator_C_bgsep_B0}{sensor_c_pos}{0.123}{}{1}
\resultdef{bgsep/excavator_C_bgsep_B0}{sensor_warp_max_dev}{0.257}{}{1}
\resultdef{bgsep/excavator_C_bgsep_B0}{ssim}{0.927}{}{1}
\resultdef{bgsep/excavator_C_bgsep_B0}{train_minutes}{219}{}{1}
\resultdef{bgsep/excavator_C_bgsep_B0e}{iter_ms_p50}{317}{}{1}
\resultdef{bgsep/excavator_C_bgsep_B0e}{iter_ms_p95}{610}{}{1}
\resultdef{bgsep/excavator_C_bgsep_B0e}{lpips}{0.075}{}{1}
\resultdef{bgsep/excavator_C_bgsep_B0e}{mask_lpips}{0.105}{}{1}
\resultdef{bgsep/excavator_C_bgsep_B0e}{mask_psnr}{26.68}{}{1}
\resultdef{bgsep/excavator_C_bgsep_B0e}{mask_ssim}{0.815}{}{1}
\resultdef{bgsep/excavator_C_bgsep_B0e}{mid_lpips}{0.086}{}{1}
\resultdef{bgsep/excavator_C_bgsep_B0e}{mid_mask_lpips}{0.122}{}{1}
\resultdef{bgsep/excavator_C_bgsep_B0e}{mid_mask_psnr}{25.79}{}{1}
\resultdef{bgsep/excavator_C_bgsep_B0e}{mid_mask_ssim}{0.800}{}{1}
\resultdef{bgsep/excavator_C_bgsep_B0e}{mid_psnr}{31.01}{}{1}
\resultdef{bgsep/excavator_C_bgsep_B0e}{mid_ssim}{0.918}{}{1}
\resultdef{bgsep/excavator_C_bgsep_B0e}{n_dynamic}{13967}{}{1}
\resultdef{bgsep/excavator_C_bgsep_B0e}{n_static}{80899}{}{1}
\resultdef{bgsep/excavator_C_bgsep_B0e}{psnr}{31.83}{}{1}
\resultdef{bgsep/excavator_C_bgsep_B0e}{sensor_c_neg}{0.127}{}{1}
\resultdef{bgsep/excavator_C_bgsep_B0e}{sensor_c_pos}{0.123}{}{1}
\resultdef{bgsep/excavator_C_bgsep_B0e}{sensor_warp_max_dev}{0.261}{}{1}
\resultdef{bgsep/excavator_C_bgsep_B0e}{ssim}{0.923}{}{1}
\resultdef{bgsep/excavator_C_bgsep_B0e}{train_minutes}{160}{}{1}
\resultdef{bgsep/excavator_C_bgsep_ctrl}{iter_ms_p50}{234}{}{1}
\resultdef{bgsep/excavator_C_bgsep_ctrl}{iter_ms_p95}{268}{}{1}
\resultdef{bgsep/excavator_C_bgsep_ctrl}{lpips}{0.074}{}{1}
\resultdef{bgsep/excavator_C_bgsep_ctrl}{mask_lpips}{0.103}{}{1}
\resultdef{bgsep/excavator_C_bgsep_ctrl}{mask_psnr}{27.14}{}{1}
\resultdef{bgsep/excavator_C_bgsep_ctrl}{mask_ssim}{0.813}{}{1}
\resultdef{bgsep/excavator_C_bgsep_ctrl}{mid_lpips}{0.086}{}{1}
\resultdef{bgsep/excavator_C_bgsep_ctrl}{mid_mask_lpips}{0.122}{}{1}
\resultdef{bgsep/excavator_C_bgsep_ctrl}{mid_mask_psnr}{25.88}{}{1}
\resultdef{bgsep/excavator_C_bgsep_ctrl}{mid_mask_ssim}{0.791}{}{1}
\resultdef{bgsep/excavator_C_bgsep_ctrl}{mid_psnr}{31.09}{}{1}
\resultdef{bgsep/excavator_C_bgsep_ctrl}{mid_ssim}{0.913}{}{1}
\resultdef{bgsep/excavator_C_bgsep_ctrl}{n_dynamic}{33607}{}{1}
\resultdef{bgsep/excavator_C_bgsep_ctrl}{n_static}{64451}{}{1}
\resultdef{bgsep/excavator_C_bgsep_ctrl}{psnr}{32.23}{}{1}
\resultdef{bgsep/excavator_C_bgsep_ctrl}{sensor_c_neg}{0.129}{}{1}
\resultdef{bgsep/excavator_C_bgsep_ctrl}{sensor_c_pos}{0.125}{}{1}
\resultdef{bgsep/excavator_C_bgsep_ctrl}{sensor_warp_max_dev}{0.253}{}{1}
\resultdef{bgsep/excavator_C_bgsep_ctrl}{ssim}{0.920}{}{1}
\resultdef{bgsep/excavator_C_bgsep_ctrl}{train_minutes}{101}{}{1}
\resultdef{bgsep/excavator_D_bgsep_B0}{iter_ms_p50}{239}{}{1}
\resultdef{bgsep/excavator_D_bgsep_B0}{iter_ms_p95}{274}{}{1}
\resultdef{bgsep/excavator_D_bgsep_B0}{lpips}{0.110}{}{1}
\resultdef{bgsep/excavator_D_bgsep_B0}{mask_lpips}{0.157}{}{1}
\resultdef{bgsep/excavator_D_bgsep_B0}{mask_psnr}{23.86}{}{1}
\resultdef{bgsep/excavator_D_bgsep_B0}{mask_ssim}{0.760}{}{1}
\resultdef{bgsep/excavator_D_bgsep_B0}{mid_lpips}{0.138}{}{1}
\resultdef{bgsep/excavator_D_bgsep_B0}{mid_mask_lpips}{0.197}{}{1}
\resultdef{bgsep/excavator_D_bgsep_B0}{mid_mask_psnr}{22.69}{}{1}
\resultdef{bgsep/excavator_D_bgsep_B0}{mid_mask_ssim}{0.738}{}{1}
\resultdef{bgsep/excavator_D_bgsep_B0}{mid_psnr}{27.78}{}{1}
\resultdef{bgsep/excavator_D_bgsep_B0}{mid_ssim}{0.889}{}{1}
\resultdef{bgsep/excavator_D_bgsep_B0}{n_dynamic}{12837}{}{1}
\resultdef{bgsep/excavator_D_bgsep_B0}{n_static}{60218}{}{1}
\resultdef{bgsep/excavator_D_bgsep_B0}{psnr}{29.04}{}{1}
\resultdef{bgsep/excavator_D_bgsep_B0}{sensor_c_neg}{0.118}{}{1}
\resultdef{bgsep/excavator_D_bgsep_B0}{sensor_c_pos}{0.115}{}{1}
\resultdef{bgsep/excavator_D_bgsep_B0}{sensor_warp_max_dev}{0.287}{}{1}
\resultdef{bgsep/excavator_D_bgsep_B0}{ssim}{0.900}{}{1}
\resultdef{bgsep/excavator_D_bgsep_B0}{train_minutes}{105}{}{1}
\resultdef{bgsep/excavator_D_bgsep_B1e}{iter_ms_p50}{248}{}{1}
\resultdef{bgsep/excavator_D_bgsep_B1e}{iter_ms_p95}{284}{}{1}
\resultdef{bgsep/excavator_D_bgsep_B1e}{lpips}{0.110}{}{1}
\resultdef{bgsep/excavator_D_bgsep_B1e}{mask_lpips}{0.157}{}{1}
\resultdef{bgsep/excavator_D_bgsep_B1e}{mask_psnr}{23.59}{}{1}
\resultdef{bgsep/excavator_D_bgsep_B1e}{mask_ssim}{0.753}{}{1}
\resultdef{bgsep/excavator_D_bgsep_B1e}{mid_lpips}{0.141}{}{1}
\resultdef{bgsep/excavator_D_bgsep_B1e}{mid_mask_lpips}{0.192}{}{1}
\resultdef{bgsep/excavator_D_bgsep_B1e}{mid_mask_psnr}{22.42}{}{1}
\resultdef{bgsep/excavator_D_bgsep_B1e}{mid_mask_ssim}{0.732}{}{1}
\resultdef{bgsep/excavator_D_bgsep_B1e}{mid_psnr}{27.60}{}{1}
\resultdef{bgsep/excavator_D_bgsep_B1e}{mid_ssim}{0.886}{}{1}
\resultdef{bgsep/excavator_D_bgsep_B1e}{n_dynamic}{8674}{}{1}
\resultdef{bgsep/excavator_D_bgsep_B1e}{n_static}{97152}{}{1}
\resultdef{bgsep/excavator_D_bgsep_B1e}{psnr}{28.87}{}{1}
\resultdef{bgsep/excavator_D_bgsep_B1e}{sensor_c_neg}{0.118}{}{1}
\resultdef{bgsep/excavator_D_bgsep_B1e}{sensor_c_pos}{0.114}{}{1}
\resultdef{bgsep/excavator_D_bgsep_B1e}{sensor_warp_max_dev}{0.292}{}{1}
\resultdef{bgsep/excavator_D_bgsep_B1e}{ssim}{0.898}{}{1}
\resultdef{bgsep/excavator_D_bgsep_B1e}{train_minutes}{108}{}{1}
\resultdef{bgsep/excavator_D_bgsep_ctrl}{iter_ms_p50}{236}{}{1}
\resultdef{bgsep/excavator_D_bgsep_ctrl}{iter_ms_p95}{275}{}{1}
\resultdef{bgsep/excavator_D_bgsep_ctrl}{lpips}{0.101}{}{1}
\resultdef{bgsep/excavator_D_bgsep_ctrl}{mask_lpips}{0.146}{}{1}
\resultdef{bgsep/excavator_D_bgsep_ctrl}{mask_psnr}{24.47}{}{1}
\resultdef{bgsep/excavator_D_bgsep_ctrl}{mask_ssim}{0.763}{}{1}
\resultdef{bgsep/excavator_D_bgsep_ctrl}{mid_lpips}{0.128}{}{1}
\resultdef{bgsep/excavator_D_bgsep_ctrl}{mid_mask_lpips}{0.180}{}{1}
\resultdef{bgsep/excavator_D_bgsep_ctrl}{mid_mask_psnr}{23.22}{}{1}
\resultdef{bgsep/excavator_D_bgsep_ctrl}{mid_mask_ssim}{0.740}{}{1}
\resultdef{bgsep/excavator_D_bgsep_ctrl}{mid_psnr}{28.29}{}{1}
\resultdef{bgsep/excavator_D_bgsep_ctrl}{mid_ssim}{0.890}{}{1}
\resultdef{bgsep/excavator_D_bgsep_ctrl}{n_dynamic}{23324}{}{1}
\resultdef{bgsep/excavator_D_bgsep_ctrl}{n_static}{69423}{}{1}
\resultdef{bgsep/excavator_D_bgsep_ctrl}{psnr}{29.59}{}{1}
\resultdef{bgsep/excavator_D_bgsep_ctrl}{sensor_c_neg}{0.120}{}{1}
\resultdef{bgsep/excavator_D_bgsep_ctrl}{sensor_c_pos}{0.116}{}{1}
\resultdef{bgsep/excavator_D_bgsep_ctrl}{sensor_warp_max_dev}{0.279}{}{1}
\resultdef{bgsep/excavator_D_bgsep_ctrl}{ssim}{0.901}{}{1}
\resultdef{bgsep/excavator_D_bgsep_ctrl}{train_minutes}{102}{}{1}
\resultdef{bgsep/jeep_posefix_C_bgsep_B0}{iter_ms_p50}{411}{}{1}
\resultdef{bgsep/jeep_posefix_C_bgsep_B0}{iter_ms_p95}{609}{}{1}
\resultdef{bgsep/jeep_posefix_C_bgsep_B0}{lpips}{0.053}{}{1}
\resultdef{bgsep/jeep_posefix_C_bgsep_B0}{mask_lpips}{0.108}{}{1}
\resultdef{bgsep/jeep_posefix_C_bgsep_B0}{mask_psnr}{25.63}{}{1}
\resultdef{bgsep/jeep_posefix_C_bgsep_B0}{mask_ssim}{0.740}{}{1}
\resultdef{bgsep/jeep_posefix_C_bgsep_B0}{mid_lpips}{0.056}{}{1}
\resultdef{bgsep/jeep_posefix_C_bgsep_B0}{mid_mask_lpips}{0.115}{}{1}
\resultdef{bgsep/jeep_posefix_C_bgsep_B0}{mid_mask_psnr}{25.18}{}{1}
\resultdef{bgsep/jeep_posefix_C_bgsep_B0}{mid_mask_ssim}{0.724}{}{1}
\resultdef{bgsep/jeep_posefix_C_bgsep_B0}{mid_psnr}{30.20}{}{1}
\resultdef{bgsep/jeep_posefix_C_bgsep_B0}{mid_ssim}{0.878}{}{1}
\resultdef{bgsep/jeep_posefix_C_bgsep_B0}{n_dynamic}{20429}{}{1}
\resultdef{bgsep/jeep_posefix_C_bgsep_B0}{n_static}{44572}{}{1}
\resultdef{bgsep/jeep_posefix_C_bgsep_B0}{psnr}{30.77}{}{1}
\resultdef{bgsep/jeep_posefix_C_bgsep_B0}{sensor_c_neg}{0.108}{}{1}
\resultdef{bgsep/jeep_posefix_C_bgsep_B0}{sensor_c_pos}{0.107}{}{1}
\resultdef{bgsep/jeep_posefix_C_bgsep_B0}{sensor_warp_max_dev}{0.260}{}{1}
\resultdef{bgsep/jeep_posefix_C_bgsep_B0}{ssim}{0.883}{}{1}
\resultdef{bgsep/jeep_posefix_C_bgsep_B0}{train_minutes}{181}{}{1}
\resultdef{bgsep/jeep_posefix_C_bgsep_B1e}{iter_ms_p50}{315}{}{1}
\resultdef{bgsep/jeep_posefix_C_bgsep_B1e}{iter_ms_p95}{565}{}{1}
\resultdef{bgsep/jeep_posefix_C_bgsep_B1e}{lpips}{0.050}{}{1}
\resultdef{bgsep/jeep_posefix_C_bgsep_B1e}{mask_lpips}{0.099}{}{1}
\resultdef{bgsep/jeep_posefix_C_bgsep_B1e}{mask_psnr}{25.93}{}{1}
\resultdef{bgsep/jeep_posefix_C_bgsep_B1e}{mask_ssim}{0.746}{}{1}
\resultdef{bgsep/jeep_posefix_C_bgsep_B1e}{mid_lpips}{0.054}{}{1}
\resultdef{bgsep/jeep_posefix_C_bgsep_B1e}{mid_mask_lpips}{0.105}{}{1}
\resultdef{bgsep/jeep_posefix_C_bgsep_B1e}{mid_mask_psnr}{25.46}{}{1}
\resultdef{bgsep/jeep_posefix_C_bgsep_B1e}{mid_mask_ssim}{0.731}{}{1}
\resultdef{bgsep/jeep_posefix_C_bgsep_B1e}{mid_psnr}{30.28}{}{1}
\resultdef{bgsep/jeep_posefix_C_bgsep_B1e}{mid_ssim}{0.878}{}{1}
\resultdef{bgsep/jeep_posefix_C_bgsep_B1e}{n_dynamic}{17413}{}{1}
\resultdef{bgsep/jeep_posefix_C_bgsep_B1e}{n_static}{85275}{}{1}
\resultdef{bgsep/jeep_posefix_C_bgsep_B1e}{psnr}{30.90}{}{1}
\resultdef{bgsep/jeep_posefix_C_bgsep_B1e}{sensor_c_neg}{0.109}{}{1}
\resultdef{bgsep/jeep_posefix_C_bgsep_B1e}{sensor_c_pos}{0.107}{}{1}
\resultdef{bgsep/jeep_posefix_C_bgsep_B1e}{sensor_warp_max_dev}{0.259}{}{1}
\resultdef{bgsep/jeep_posefix_C_bgsep_B1e}{ssim}{0.884}{}{1}
\resultdef{bgsep/jeep_posefix_C_bgsep_B1e}{train_minutes}{159}{}{1}
\resultdef{bgsep/jeep_posefix_C_bgsep_ctrl}{iter_ms_p50}{386}{}{1}
\resultdef{bgsep/jeep_posefix_C_bgsep_ctrl}{iter_ms_p95}{601}{}{1}
\resultdef{bgsep/jeep_posefix_C_bgsep_ctrl}{lpips}{0.048}{}{1}
\resultdef{bgsep/jeep_posefix_C_bgsep_ctrl}{mask_lpips}{0.096}{}{1}
\resultdef{bgsep/jeep_posefix_C_bgsep_ctrl}{mask_psnr}{25.81}{}{1}
\resultdef{bgsep/jeep_posefix_C_bgsep_ctrl}{mask_ssim}{0.741}{}{1}
\resultdef{bgsep/jeep_posefix_C_bgsep_ctrl}{mid_lpips}{0.052}{}{1}
\resultdef{bgsep/jeep_posefix_C_bgsep_ctrl}{mid_mask_lpips}{0.105}{}{1}
\resultdef{bgsep/jeep_posefix_C_bgsep_ctrl}{mid_mask_psnr}{25.25}{}{1}
\resultdef{bgsep/jeep_posefix_C_bgsep_ctrl}{mid_mask_ssim}{0.723}{}{1}
\resultdef{bgsep/jeep_posefix_C_bgsep_ctrl}{mid_psnr}{30.16}{}{1}
\resultdef{bgsep/jeep_posefix_C_bgsep_ctrl}{mid_ssim}{0.875}{}{1}
\resultdef{bgsep/jeep_posefix_C_bgsep_ctrl}{n_dynamic}{37266}{}{1}
\resultdef{bgsep/jeep_posefix_C_bgsep_ctrl}{n_static}{63206}{}{1}
\resultdef{bgsep/jeep_posefix_C_bgsep_ctrl}{psnr}{30.81}{}{1}
\resultdef{bgsep/jeep_posefix_C_bgsep_ctrl}{sensor_c_neg}{0.109}{}{1}
\resultdef{bgsep/jeep_posefix_C_bgsep_ctrl}{sensor_c_pos}{0.108}{}{1}
\resultdef{bgsep/jeep_posefix_C_bgsep_ctrl}{sensor_warp_max_dev}{0.256}{}{1}
\resultdef{bgsep/jeep_posefix_C_bgsep_ctrl}{ssim}{0.882}{}{1}
\resultdef{bgsep/jeep_posefix_C_bgsep_ctrl}{train_minutes}{176}{}{1}
\resultdef{bgsep/jeep_posefix_D_bgsep_B0}{iter_ms_p50}{185}{}{1}
\resultdef{bgsep/jeep_posefix_D_bgsep_B0}{iter_ms_p95}{221}{}{1}
\resultdef{bgsep/jeep_posefix_D_bgsep_B0}{lpips}{0.090}{}{1}
\resultdef{bgsep/jeep_posefix_D_bgsep_B0}{mask_lpips}{0.186}{}{1}
\resultdef{bgsep/jeep_posefix_D_bgsep_B0}{mask_psnr}{21.98}{}{1}
\resultdef{bgsep/jeep_posefix_D_bgsep_B0}{mask_ssim}{0.621}{}{1}
\resultdef{bgsep/jeep_posefix_D_bgsep_B0}{mid_lpips}{0.103}{}{1}
\resultdef{bgsep/jeep_posefix_D_bgsep_B0}{mid_mask_lpips}{0.220}{}{1}
\resultdef{bgsep/jeep_posefix_D_bgsep_B0}{mid_mask_psnr}{20.79}{}{1}
\resultdef{bgsep/jeep_posefix_D_bgsep_B0}{mid_mask_ssim}{0.585}{}{1}
\resultdef{bgsep/jeep_posefix_D_bgsep_B0}{mid_psnr}{26.71}{}{1}
\resultdef{bgsep/jeep_posefix_D_bgsep_B0}{mid_ssim}{0.838}{}{1}
\resultdef{bgsep/jeep_posefix_D_bgsep_B0}{n_dynamic}{19187}{}{1}
\resultdef{bgsep/jeep_posefix_D_bgsep_B0}{n_static}{62586}{}{1}
\resultdef{bgsep/jeep_posefix_D_bgsep_B0}{psnr}{27.72}{}{1}
\resultdef{bgsep/jeep_posefix_D_bgsep_B0}{sensor_c_neg}{0.098}{}{1}
\resultdef{bgsep/jeep_posefix_D_bgsep_B0}{sensor_c_pos}{0.097}{}{1}
\resultdef{bgsep/jeep_posefix_D_bgsep_B0}{sensor_warp_max_dev}{0.303}{}{1}
\resultdef{bgsep/jeep_posefix_D_bgsep_B0}{ssim}{0.850}{}{1}
\resultdef{bgsep/jeep_posefix_D_bgsep_B0}{train_minutes}{82}{}{1}
\resultdef{bgsep/jeep_posefix_D_bgsep_B1e}{iter_ms_p50}{190}{}{1}
\resultdef{bgsep/jeep_posefix_D_bgsep_B1e}{iter_ms_p95}{224}{}{1}
\resultdef{bgsep/jeep_posefix_D_bgsep_B1e}{lpips}{0.089}{}{1}
\resultdef{bgsep/jeep_posefix_D_bgsep_B1e}{mask_lpips}{0.179}{}{1}
\resultdef{bgsep/jeep_posefix_D_bgsep_B1e}{mask_psnr}{22.41}{}{1}
\resultdef{bgsep/jeep_posefix_D_bgsep_B1e}{mask_ssim}{0.625}{}{1}
\resultdef{bgsep/jeep_posefix_D_bgsep_B1e}{mid_lpips}{0.105}{}{1}
\resultdef{bgsep/jeep_posefix_D_bgsep_B1e}{mid_mask_lpips}{0.211}{}{1}
\resultdef{bgsep/jeep_posefix_D_bgsep_B1e}{mid_mask_psnr}{21.16}{}{1}
\resultdef{bgsep/jeep_posefix_D_bgsep_B1e}{mid_mask_ssim}{0.588}{}{1}
\resultdef{bgsep/jeep_posefix_D_bgsep_B1e}{mid_psnr}{26.73}{}{1}
\resultdef{bgsep/jeep_posefix_D_bgsep_B1e}{mid_ssim}{0.833}{}{1}
\resultdef{bgsep/jeep_posefix_D_bgsep_B1e}{n_dynamic}{12009}{}{1}
\resultdef{bgsep/jeep_posefix_D_bgsep_B1e}{n_static}{116494}{}{1}
\resultdef{bgsep/jeep_posefix_D_bgsep_B1e}{psnr}{27.77}{}{1}
\resultdef{bgsep/jeep_posefix_D_bgsep_B1e}{sensor_c_neg}{0.099}{}{1}
\resultdef{bgsep/jeep_posefix_D_bgsep_B1e}{sensor_c_pos}{0.098}{}{1}
\resultdef{bgsep/jeep_posefix_D_bgsep_B1e}{sensor_warp_max_dev}{0.301}{}{1}
\resultdef{bgsep/jeep_posefix_D_bgsep_B1e}{ssim}{0.846}{}{1}
\resultdef{bgsep/jeep_posefix_D_bgsep_B1e}{train_minutes}{84}{}{1}
\resultdef{bgsep/jeep_posefix_D_bgsep_ctrl}{iter_ms_p50}{179}{}{1}
\resultdef{bgsep/jeep_posefix_D_bgsep_ctrl}{iter_ms_p95}{216}{}{1}
\resultdef{bgsep/jeep_posefix_D_bgsep_ctrl}{lpips}{0.079}{}{1}
\resultdef{bgsep/jeep_posefix_D_bgsep_ctrl}{mask_lpips}{0.165}{}{1}
\resultdef{bgsep/jeep_posefix_D_bgsep_ctrl}{mask_psnr}{22.70}{}{1}
\resultdef{bgsep/jeep_posefix_D_bgsep_ctrl}{mask_ssim}{0.636}{}{1}
\resultdef{bgsep/jeep_posefix_D_bgsep_ctrl}{mid_lpips}{0.093}{}{1}
\resultdef{bgsep/jeep_posefix_D_bgsep_ctrl}{mid_mask_lpips}{0.197}{}{1}
\resultdef{bgsep/jeep_posefix_D_bgsep_ctrl}{mid_mask_psnr}{21.61}{}{1}
\resultdef{bgsep/jeep_posefix_D_bgsep_ctrl}{mid_mask_ssim}{0.597}{}{1}
\resultdef{bgsep/jeep_posefix_D_bgsep_ctrl}{mid_psnr}{26.85}{}{1}
\resultdef{bgsep/jeep_posefix_D_bgsep_ctrl}{mid_ssim}{0.837}{}{1}
\resultdef{bgsep/jeep_posefix_D_bgsep_ctrl}{n_dynamic}{30787}{}{1}
\resultdef{bgsep/jeep_posefix_D_bgsep_ctrl}{n_static}{94957}{}{1}
\resultdef{bgsep/jeep_posefix_D_bgsep_ctrl}{psnr}{27.99}{}{1}
\resultdef{bgsep/jeep_posefix_D_bgsep_ctrl}{sensor_c_neg}{0.099}{}{1}
\resultdef{bgsep/jeep_posefix_D_bgsep_ctrl}{sensor_c_pos}{0.098}{}{1}
\resultdef{bgsep/jeep_posefix_D_bgsep_ctrl}{sensor_warp_max_dev}{0.298}{}{1}
\resultdef{bgsep/jeep_posefix_D_bgsep_ctrl}{ssim}{0.850}{}{1}
\resultdef{bgsep/jeep_posefix_D_bgsep_ctrl}{train_minutes}{79}{}{1}
\resultdef{bgsep/sunflower_C_bgsep_B0}{iter_ms_p50}{209}{}{1}
\resultdef{bgsep/sunflower_C_bgsep_B0}{iter_ms_p95}{248}{}{1}
\resultdef{bgsep/sunflower_C_bgsep_B0}{lpips}{0.053}{}{1}
\resultdef{bgsep/sunflower_C_bgsep_B0}{mask_lpips}{0.091}{}{1}
\resultdef{bgsep/sunflower_C_bgsep_B0}{mask_psnr}{23.74}{}{1}
\resultdef{bgsep/sunflower_C_bgsep_B0}{mask_ssim}{0.765}{}{1}
\resultdef{bgsep/sunflower_C_bgsep_B0}{mid_lpips}{0.061}{}{1}
\resultdef{bgsep/sunflower_C_bgsep_B0}{mid_mask_lpips}{0.113}{}{1}
\resultdef{bgsep/sunflower_C_bgsep_B0}{mid_mask_psnr}{22.23}{}{1}
\resultdef{bgsep/sunflower_C_bgsep_B0}{mid_mask_ssim}{0.740}{}{1}
\resultdef{bgsep/sunflower_C_bgsep_B0}{mid_psnr}{29.17}{}{1}
\resultdef{bgsep/sunflower_C_bgsep_B0}{mid_ssim}{0.891}{}{1}
\resultdef{bgsep/sunflower_C_bgsep_B0}{n_dynamic}{7153}{}{1}
\resultdef{bgsep/sunflower_C_bgsep_B0}{n_static}{76233}{}{1}
\resultdef{bgsep/sunflower_C_bgsep_B0}{psnr}{30.05}{}{1}
\resultdef{bgsep/sunflower_C_bgsep_B0}{sensor_c_neg}{0.115}{}{1}
\resultdef{bgsep/sunflower_C_bgsep_B0}{sensor_c_pos}{0.114}{}{1}
\resultdef{bgsep/sunflower_C_bgsep_B0}{sensor_warp_max_dev}{0.241}{}{1}
\resultdef{bgsep/sunflower_C_bgsep_B0}{ssim}{0.894}{}{1}
\resultdef{bgsep/sunflower_C_bgsep_B0}{train_minutes}{93}{}{1}
\resultdef{bgsep/sunflower_C_bgsep_B1e}{iter_ms_p50}{214}{}{1}
\resultdef{bgsep/sunflower_C_bgsep_B1e}{iter_ms_p95}{252}{}{1}
\resultdef{bgsep/sunflower_C_bgsep_B1e}{lpips}{0.061}{}{1}
\resultdef{bgsep/sunflower_C_bgsep_B1e}{mask_lpips}{0.113}{}{1}
\resultdef{bgsep/sunflower_C_bgsep_B1e}{mask_psnr}{22.53}{}{1}
\resultdef{bgsep/sunflower_C_bgsep_B1e}{mask_ssim}{0.742}{}{1}
\resultdef{bgsep/sunflower_C_bgsep_B1e}{mid_lpips}{0.072}{}{1}
\resultdef{bgsep/sunflower_C_bgsep_B1e}{mid_mask_lpips}{0.134}{}{1}
\resultdef{bgsep/sunflower_C_bgsep_B1e}{mid_mask_psnr}{21.30}{}{1}
\resultdef{bgsep/sunflower_C_bgsep_B1e}{mid_mask_ssim}{0.722}{}{1}
\resultdef{bgsep/sunflower_C_bgsep_B1e}{mid_psnr}{28.54}{}{1}
\resultdef{bgsep/sunflower_C_bgsep_B1e}{mid_ssim}{0.887}{}{1}
\resultdef{bgsep/sunflower_C_bgsep_B1e}{n_dynamic}{6439}{}{1}
\resultdef{bgsep/sunflower_C_bgsep_B1e}{n_static}{129796}{}{1}
\resultdef{bgsep/sunflower_C_bgsep_B1e}{psnr}{29.37}{}{1}
\resultdef{bgsep/sunflower_C_bgsep_B1e}{sensor_c_neg}{0.115}{}{1}
\resultdef{bgsep/sunflower_C_bgsep_B1e}{sensor_c_pos}{0.114}{}{1}
\resultdef{bgsep/sunflower_C_bgsep_B1e}{sensor_warp_max_dev}{0.242}{}{1}
\resultdef{bgsep/sunflower_C_bgsep_B1e}{ssim}{0.890}{}{1}
\resultdef{bgsep/sunflower_C_bgsep_B1e}{train_minutes}{95}{}{1}
\resultdef{bgsep/sunflower_C_bgsep_ctrl}{iter_ms_p50}{196}{}{1}
\resultdef{bgsep/sunflower_C_bgsep_ctrl}{iter_ms_p95}{233}{}{1}
\resultdef{bgsep/sunflower_C_bgsep_ctrl}{lpips}{0.044}{}{1}
\resultdef{bgsep/sunflower_C_bgsep_ctrl}{mask_lpips}{0.069}{}{1}
\resultdef{bgsep/sunflower_C_bgsep_ctrl}{mask_psnr}{24.70}{}{1}
\resultdef{bgsep/sunflower_C_bgsep_ctrl}{mask_ssim}{0.784}{}{1}
\resultdef{bgsep/sunflower_C_bgsep_ctrl}{mid_lpips}{0.051}{}{1}
\resultdef{bgsep/sunflower_C_bgsep_ctrl}{mid_mask_lpips}{0.086}{}{1}
\resultdef{bgsep/sunflower_C_bgsep_ctrl}{mid_mask_psnr}{23.21}{}{1}
\resultdef{bgsep/sunflower_C_bgsep_ctrl}{mid_mask_ssim}{0.760}{}{1}
\resultdef{bgsep/sunflower_C_bgsep_ctrl}{mid_psnr}{29.81}{}{1}
\resultdef{bgsep/sunflower_C_bgsep_ctrl}{mid_ssim}{0.893}{}{1}
\resultdef{bgsep/sunflower_C_bgsep_ctrl}{n_dynamic}{10983}{}{1}
\resultdef{bgsep/sunflower_C_bgsep_ctrl}{n_static}{121620}{}{1}
\resultdef{bgsep/sunflower_C_bgsep_ctrl}{psnr}{30.59}{}{1}
\resultdef{bgsep/sunflower_C_bgsep_ctrl}{sensor_c_neg}{0.115}{}{1}
\resultdef{bgsep/sunflower_C_bgsep_ctrl}{sensor_c_pos}{0.115}{}{1}
\resultdef{bgsep/sunflower_C_bgsep_ctrl}{sensor_warp_max_dev}{0.239}{}{1}
\resultdef{bgsep/sunflower_C_bgsep_ctrl}{ssim}{0.896}{}{1}
\resultdef{bgsep/sunflower_C_bgsep_ctrl}{train_minutes}{86}{}{1}
\resultdef{bgsep/sunflower_D_bgsep_B0}{iter_ms_p50}{474}{}{1}
\resultdef{bgsep/sunflower_D_bgsep_B0}{iter_ms_p95}{683}{}{1}
\resultdef{bgsep/sunflower_D_bgsep_B0}{lpips}{0.109}{}{1}
\resultdef{bgsep/sunflower_D_bgsep_B0}{mask_lpips}{0.220}{}{1}
\resultdef{bgsep/sunflower_D_bgsep_B0}{mask_psnr}{18.84}{}{1}
\resultdef{bgsep/sunflower_D_bgsep_B0}{mask_ssim}{0.651}{}{1}
\resultdef{bgsep/sunflower_D_bgsep_B0}{mid_lpips}{0.127}{}{1}
\resultdef{bgsep/sunflower_D_bgsep_B0}{mid_mask_lpips}{0.254}{}{1}
\resultdef{bgsep/sunflower_D_bgsep_B0}{mid_mask_psnr}{18.37}{}{1}
\resultdef{bgsep/sunflower_D_bgsep_B0}{mid_mask_ssim}{0.648}{}{1}
\resultdef{bgsep/sunflower_D_bgsep_B0}{mid_psnr}{25.67}{}{1}
\resultdef{bgsep/sunflower_D_bgsep_B0}{mid_ssim}{0.862}{}{1}
\resultdef{bgsep/sunflower_D_bgsep_B0}{n_dynamic}{7312}{}{1}
\resultdef{bgsep/sunflower_D_bgsep_B0}{n_static}{80888}{}{1}
\resultdef{bgsep/sunflower_D_bgsep_B0}{psnr}{26.15}{}{1}
\resultdef{bgsep/sunflower_D_bgsep_B0}{sensor_c_neg}{0.106}{}{1}
\resultdef{bgsep/sunflower_D_bgsep_B0}{sensor_c_pos}{0.106}{}{1}
\resultdef{bgsep/sunflower_D_bgsep_B0}{sensor_warp_max_dev}{0.279}{}{1}
\resultdef{bgsep/sunflower_D_bgsep_B0}{ssim}{0.866}{}{1}
\resultdef{bgsep/sunflower_D_bgsep_B0}{train_minutes}{207}{}{1}
\resultdef{bgsep/sunflower_D_bgsep_B0e}{iter_ms_p50}{420}{}{1}
\resultdef{bgsep/sunflower_D_bgsep_B0e}{iter_ms_p95}{659}{}{1}
\resultdef{bgsep/sunflower_D_bgsep_B0e}{lpips}{0.105}{}{1}
\resultdef{bgsep/sunflower_D_bgsep_B0e}{mask_lpips}{0.208}{}{1}
\resultdef{bgsep/sunflower_D_bgsep_B0e}{mask_psnr}{19.10}{}{1}
\resultdef{bgsep/sunflower_D_bgsep_B0e}{mask_ssim}{0.653}{}{1}
\resultdef{bgsep/sunflower_D_bgsep_B0e}{mid_lpips}{0.123}{}{1}
\resultdef{bgsep/sunflower_D_bgsep_B0e}{mid_mask_lpips}{0.239}{}{1}
\resultdef{bgsep/sunflower_D_bgsep_B0e}{mid_mask_psnr}{18.53}{}{1}
\resultdef{bgsep/sunflower_D_bgsep_B0e}{mid_mask_ssim}{0.648}{}{1}
\resultdef{bgsep/sunflower_D_bgsep_B0e}{mid_psnr}{25.77}{}{1}
\resultdef{bgsep/sunflower_D_bgsep_B0e}{mid_ssim}{0.859}{}{1}
\resultdef{bgsep/sunflower_D_bgsep_B0e}{n_dynamic}{3481}{}{1}
\resultdef{bgsep/sunflower_D_bgsep_B0e}{n_static}{138755}{}{1}
\resultdef{bgsep/sunflower_D_bgsep_B0e}{psnr}{26.34}{}{1}
\resultdef{bgsep/sunflower_D_bgsep_B0e}{sensor_c_neg}{0.107}{}{1}
\resultdef{bgsep/sunflower_D_bgsep_B0e}{sensor_c_pos}{0.106}{}{1}
\resultdef{bgsep/sunflower_D_bgsep_B0e}{sensor_warp_max_dev}{0.278}{}{1}
\resultdef{bgsep/sunflower_D_bgsep_B0e}{ssim}{0.864}{}{1}
\resultdef{bgsep/sunflower_D_bgsep_B0e}{train_minutes}{192}{}{1}
\resultdef{binned/bird_C-10}{lpips}{\ensuremath{+}0.005}{}{1}
\resultdef{binned/bird_C-10}{mask_psnr}{\ensuremath{-}0.98}{}{1}
\resultdef{binned/bird_C-10}{mid_mask_psnr}{\ensuremath{-}1.08}{}{1}
\resultdef{binned/bird_C-10}{mid_psnr}{\ensuremath{-}0.87}{}{1}
\resultdef{binned/bird_C-10}{psnr}{\ensuremath{-}0.77}{}{1}
\resultdef{binned/bird_C-25}{lpips}{\ensuremath{+}0.004}{}{1}
\resultdef{binned/bird_C-25}{mask_psnr}{\ensuremath{-}1.10}{}{1}
\resultdef{binned/bird_C-25}{mid_mask_psnr}{\ensuremath{-}1.15}{}{1}
\resultdef{binned/bird_C-25}{mid_psnr}{\ensuremath{-}0.90}{}{1}
\resultdef{binned/bird_C-25}{psnr}{\ensuremath{-}0.73}{}{1}
\resultdef{binned/bird_C-5}{lpips}{\ensuremath{+}0.003}{}{1}
\resultdef{binned/bird_C-5}{mask_psnr}{\ensuremath{-}1.04}{}{1}
\resultdef{binned/bird_C-5}{mid_mask_psnr}{\ensuremath{-}1.01}{}{1}
\resultdef{binned/bird_C-5}{mid_psnr}{\ensuremath{-}0.71}{}{1}
\resultdef{binned/bird_C-5}{psnr}{\ensuremath{-}0.66}{}{1}
\resultdef{binned/bird_C-50}{lpips}{\ensuremath{+}0.003}{}{1}
\resultdef{binned/bird_C-50}{mask_psnr}{\ensuremath{-}1.05}{}{1}
\resultdef{binned/bird_C-50}{mid_mask_psnr}{\ensuremath{-}1.13}{}{1}
\resultdef{binned/bird_C-50}{mid_psnr}{\ensuremath{-}0.72}{}{1}
\resultdef{binned/bird_C-50}{psnr}{\ensuremath{-}0.60}{}{1}
\resultdef{binned/bird_D-10}{lpips}{0.000}{}{1}
\resultdef{binned/bird_D-10}{mask_psnr}{\ensuremath{-}0.60}{}{1}
\resultdef{binned/bird_D-10}{mid_mask_psnr}{\ensuremath{-}1.05}{}{1}
\resultdef{binned/bird_D-10}{mid_psnr}{\ensuremath{-}0.75}{}{1}
\resultdef{binned/bird_D-10}{psnr}{\ensuremath{-}0.39}{}{1}
\resultdef{binned/bird_D-25}{lpips}{\ensuremath{+}0.003}{}{1}
\resultdef{binned/bird_D-25}{mask_psnr}{\ensuremath{-}0.63}{}{1}
\resultdef{binned/bird_D-25}{mid_mask_psnr}{\ensuremath{-}0.98}{}{1}
\resultdef{binned/bird_D-25}{mid_psnr}{\ensuremath{-}0.82}{}{1}
\resultdef{binned/bird_D-25}{psnr}{\ensuremath{-}0.46}{}{1}
\resultdef{binned/bird_D-5}{lpips}{\ensuremath{+}0.003}{}{1}
\resultdef{binned/bird_D-5}{mask_psnr}{\ensuremath{-}0.69}{}{1}
\resultdef{binned/bird_D-5}{mid_mask_psnr}{\ensuremath{-}1.01}{}{1}
\resultdef{binned/bird_D-5}{mid_psnr}{\ensuremath{-}0.84}{}{1}
\resultdef{binned/bird_D-5}{psnr}{\ensuremath{-}0.52}{}{1}
\resultdef{binned/bird_D-50}{lpips}{\ensuremath{+}0.002}{}{1}
\resultdef{binned/bird_D-50}{mask_psnr}{\ensuremath{-}0.70}{}{1}
\resultdef{binned/bird_D-50}{mid_mask_psnr}{\ensuremath{-}1.00}{}{1}
\resultdef{binned/bird_D-50}{mid_psnr}{\ensuremath{-}0.67}{}{1}
\resultdef{binned/bird_D-50}{psnr}{\ensuremath{-}0.54}{}{1}
\resultdef{binned/excavator_C-10}{lpips}{\ensuremath{-}0.005}{}{1}
\resultdef{binned/excavator_C-10}{mask_psnr}{\ensuremath{-}0.98}{}{1}
\resultdef{binned/excavator_C-10}{mid_mask_psnr}{\ensuremath{-}1.14}{}{1}
\resultdef{binned/excavator_C-10}{mid_psnr}{\ensuremath{-}1.04}{}{1}
\resultdef{binned/excavator_C-10}{psnr}{\ensuremath{-}0.81}{}{1}
\resultdef{binned/excavator_C-25}{lpips}{\ensuremath{-}0.009}{}{1}
\resultdef{binned/excavator_C-25}{mask_psnr}{\ensuremath{-}0.91}{}{1}
\resultdef{binned/excavator_C-25}{mid_mask_psnr}{\ensuremath{-}1.07}{}{1}
\resultdef{binned/excavator_C-25}{mid_psnr}{\ensuremath{-}0.86}{}{1}
\resultdef{binned/excavator_C-25}{psnr}{\ensuremath{-}0.65}{}{1}
\resultdef{binned/excavator_C-5}{lpips}{\ensuremath{-}0.004}{}{1}
\resultdef{binned/excavator_C-5}{mask_psnr}{\ensuremath{-}0.92}{}{1}
\resultdef{binned/excavator_C-5}{mid_mask_psnr}{\ensuremath{-}1.20}{}{1}
\resultdef{binned/excavator_C-5}{mid_psnr}{\ensuremath{-}1.00}{}{1}
\resultdef{binned/excavator_C-5}{psnr}{\ensuremath{-}0.71}{}{1}
\resultdef{binned/excavator_C-50}{lpips}{\ensuremath{-}0.001}{}{1}
\resultdef{binned/excavator_C-50}{mask_psnr}{\ensuremath{-}1.04}{}{1}
\resultdef{binned/excavator_C-50}{mid_mask_psnr}{\ensuremath{-}1.12}{}{1}
\resultdef{binned/excavator_C-50}{mid_psnr}{\ensuremath{-}1.33}{}{1}
\resultdef{binned/excavator_C-50}{psnr}{\ensuremath{-}1.13}{}{1}
\resultdef{bird_A_bases}{iter_ms_p50}{26}{11}{3}
\resultdef{bird_A_bases}{iter_ms_p95}{36}{23}{3}
\resultdef{bird_A_bases}{lpips}{0.059}{0.001}{3}
\resultdef{bird_A_bases}{mask_lpips}{0.145}{0.003}{3}
\resultdef{bird_A_bases}{mask_psnr}{26.18}{0.13}{3}
\resultdef{bird_A_bases}{mask_ssim}{0.784}{0.003}{3}
\resultdef{bird_A_bases}{mid_lpips}{0.059}{0.001}{3}
\resultdef{bird_A_bases}{mid_mask_lpips}{0.141}{0.002}{3}
\resultdef{bird_A_bases}{mid_mask_psnr}{26.33}{0.12}{3}
\resultdef{bird_A_bases}{mid_mask_ssim}{0.786}{0.003}{3}
\resultdef{bird_A_bases}{mid_psnr}{33.44}{0.06}{3}
\resultdef{bird_A_bases}{mid_ssim}{0.909}{0.001}{3}
\resultdef{bird_A_bases}{n_dynamic}{21020}{1423}{3}
\resultdef{bird_A_bases}{n_static}{43339}{2231}{3}
\resultdef{bird_A_bases}{psnr}{33.34}{0.08}{3}
\resultdef{bird_A_bases}{ssim}{0.909}{0.001}{3}
\resultdef{bird_A_bases}{train_minutes}{13}{6}{3}
\resultdef{bird_A_bases-alldyn}{iter_ms_p50}{36}{25}{3}
\resultdef{bird_A_bases-alldyn}{iter_ms_p95}{52}{47}{3}
\resultdef{bird_A_bases-alldyn}{lpips}{0.062}{0.001}{3}
\resultdef{bird_A_bases-alldyn}{mask_lpips}{0.152}{0.005}{3}
\resultdef{bird_A_bases-alldyn}{mask_psnr}{25.46}{0.32}{3}
\resultdef{bird_A_bases-alldyn}{mask_ssim}{0.772}{0.005}{3}
\resultdef{bird_A_bases-alldyn}{mid_lpips}{0.062}{0.001}{3}
\resultdef{bird_A_bases-alldyn}{mid_mask_lpips}{0.148}{0.004}{3}
\resultdef{bird_A_bases-alldyn}{mid_mask_psnr}{25.57}{0.33}{3}
\resultdef{bird_A_bases-alldyn}{mid_mask_ssim}{0.775}{0.005}{3}
\resultdef{bird_A_bases-alldyn}{mid_psnr}{32.18}{0.37}{3}
\resultdef{bird_A_bases-alldyn}{mid_ssim}{0.902}{0.002}{3}
\resultdef{bird_A_bases-alldyn}{n_dynamic}{71996}{1434}{3}
\resultdef{bird_A_bases-alldyn}{n_static}{1}{0}{3}
\resultdef{bird_A_bases-alldyn}{psnr}{32.09}{0.37}{3}
\resultdef{bird_A_bases-alldyn}{ssim}{0.901}{0.002}{3}
\resultdef{bird_A_bases-alldyn}{train_minutes}{18}{14}{3}
\resultdef{bird_A_bases-curr}{iter_ms_p50}{62}{}{1}
\resultdef{bird_A_bases-curr}{iter_ms_p95}{103}{}{1}
\resultdef{bird_A_bases-curr}{lpips}{0.060}{}{1}
\resultdef{bird_A_bases-curr}{mask_lpips}{0.146}{}{1}
\resultdef{bird_A_bases-curr}{mask_psnr}{26.09}{}{1}
\resultdef{bird_A_bases-curr}{mask_ssim}{0.785}{}{1}
\resultdef{bird_A_bases-curr}{mid_lpips}{0.060}{}{1}
\resultdef{bird_A_bases-curr}{mid_mask_lpips}{0.143}{}{1}
\resultdef{bird_A_bases-curr}{mid_mask_psnr}{26.22}{}{1}
\resultdef{bird_A_bases-curr}{mid_mask_ssim}{0.788}{}{1}
\resultdef{bird_A_bases-curr}{mid_psnr}{33.40}{}{1}
\resultdef{bird_A_bases-curr}{mid_ssim}{0.911}{}{1}
\resultdef{bird_A_bases-curr}{n_dynamic}{47337}{}{1}
\resultdef{bird_A_bases-curr}{n_static}{46307}{}{1}
\resultdef{bird_A_bases-curr}{psnr}{33.32}{}{1}
\resultdef{bird_A_bases-curr}{ssim}{0.910}{}{1}
\resultdef{bird_A_bases-curr}{train_minutes}{33}{}{1}
\resultdef{bird_A_bases-evL1}{iter_ms_p50}{90}{2}{3}
\resultdef{bird_A_bases-evL1}{iter_ms_p95}{103}{2}{3}
\resultdef{bird_A_bases-evL1}{lpips}{0.059}{0.000}{3}
\resultdef{bird_A_bases-evL1}{mask_lpips}{0.136}{0.002}{3}
\resultdef{bird_A_bases-evL1}{mask_psnr}{27.70}{0.04}{3}
\resultdef{bird_A_bases-evL1}{mask_ssim}{0.798}{0.001}{3}
\resultdef{bird_A_bases-evL1}{mid_lpips}{0.058}{0.000}{3}
\resultdef{bird_A_bases-evL1}{mid_mask_lpips}{0.132}{0.002}{3}
\resultdef{bird_A_bases-evL1}{mid_mask_psnr}{27.95}{0.05}{3}
\resultdef{bird_A_bases-evL1}{mid_mask_ssim}{0.803}{0.000}{3}
\resultdef{bird_A_bases-evL1}{mid_psnr}{34.07}{0.06}{3}
\resultdef{bird_A_bases-evL1}{mid_ssim}{0.908}{0.000}{3}
\resultdef{bird_A_bases-evL1}{n_dynamic}{25248}{1831}{3}
\resultdef{bird_A_bases-evL1}{n_static}{47583}{1422}{3}
\resultdef{bird_A_bases-evL1}{psnr}{33.88}{0.06}{3}
\resultdef{bird_A_bases-evL1}{ssim}{0.907}{0.000}{3}
\resultdef{bird_A_bases-evL1}{train_minutes}{40}{1}{3}
\resultdef{bird_A_bases-evL1-cgrad}{iter_ms_p50}{91}{3}{3}
\resultdef{bird_A_bases-evL1-cgrad}{iter_ms_p95}{103}{4}{3}
\resultdef{bird_A_bases-evL1-cgrad}{lpips}{0.059}{0.001}{3}
\resultdef{bird_A_bases-evL1-cgrad}{mask_lpips}{0.136}{0.004}{3}
\resultdef{bird_A_bases-evL1-cgrad}{mask_psnr}{27.88}{0.21}{3}
\resultdef{bird_A_bases-evL1-cgrad}{mask_ssim}{0.799}{0.002}{3}
\resultdef{bird_A_bases-evL1-cgrad}{mid_lpips}{0.057}{0.001}{3}
\resultdef{bird_A_bases-evL1-cgrad}{mid_mask_lpips}{0.131}{0.004}{3}
\resultdef{bird_A_bases-evL1-cgrad}{mid_mask_psnr}{28.13}{0.23}{3}
\resultdef{bird_A_bases-evL1-cgrad}{mid_mask_ssim}{0.804}{0.002}{3}
\resultdef{bird_A_bases-evL1-cgrad}{mid_psnr}{34.23}{0.20}{3}
\resultdef{bird_A_bases-evL1-cgrad}{mid_ssim}{0.909}{0.001}{3}
\resultdef{bird_A_bases-evL1-cgrad}{n_dynamic}{23735}{1574}{3}
\resultdef{bird_A_bases-evL1-cgrad}{n_static}{47555}{2295}{3}
\resultdef{bird_A_bases-evL1-cgrad}{psnr}{34.03}{0.20}{3}
\resultdef{bird_A_bases-evL1-cgrad}{ssim}{0.908}{0.001}{3}
\resultdef{bird_A_bases-evL1-cgrad}{train_minutes}{40}{1}{3}
\resultdef{bird_A_bases-evanchor}{iter_ms_p50}{91}{}{1}
\resultdef{bird_A_bases-evanchor}{iter_ms_p95}{127}{}{1}
\resultdef{bird_A_bases-evanchor}{lpips}{0.064}{}{1}
\resultdef{bird_A_bases-evanchor}{mask_lpips}{0.155}{}{1}
\resultdef{bird_A_bases-evanchor}{mask_psnr}{27.48}{}{1}
\resultdef{bird_A_bases-evanchor}{mask_ssim}{0.797}{}{1}
\resultdef{bird_A_bases-evanchor}{mid_lpips}{0.062}{}{1}
\resultdef{bird_A_bases-evanchor}{mid_mask_lpips}{0.146}{}{1}
\resultdef{bird_A_bases-evanchor}{mid_mask_psnr}{27.83}{}{1}
\resultdef{bird_A_bases-evanchor}{mid_mask_ssim}{0.801}{}{1}
\resultdef{bird_A_bases-evanchor}{mid_psnr}{33.77}{}{1}
\resultdef{bird_A_bases-evanchor}{mid_ssim}{0.906}{}{1}
\resultdef{bird_A_bases-evanchor}{n_dynamic}{29851}{}{1}
\resultdef{bird_A_bases-evanchor}{n_static}{59535}{}{1}
\resultdef{bird_A_bases-evanchor}{psnr}{33.44}{}{1}
\resultdef{bird_A_bases-evanchor}{ssim}{0.905}{}{1}
\resultdef{bird_A_bases-evanchor}{train_minutes}{45}{}{1}
\resultdef{bird_A_bases-evhuber}{iter_ms_p50}{97}{37}{3}
\resultdef{bird_A_bases-evhuber}{iter_ms_p95}{157}{120}{3}
\resultdef{bird_A_bases-evhuber}{lpips}{0.058}{0.000}{3}
\resultdef{bird_A_bases-evhuber}{mask_lpips}{0.138}{0.001}{3}
\resultdef{bird_A_bases-evhuber}{mask_psnr}{27.58}{0.08}{3}
\resultdef{bird_A_bases-evhuber}{mask_ssim}{0.797}{0.001}{3}
\resultdef{bird_A_bases-evhuber}{mid_lpips}{0.057}{0.001}{3}
\resultdef{bird_A_bases-evhuber}{mid_mask_lpips}{0.134}{0.001}{3}
\resultdef{bird_A_bases-evhuber}{mid_mask_psnr}{27.78}{0.11}{3}
\resultdef{bird_A_bases-evhuber}{mid_mask_ssim}{0.801}{0.002}{3}
\resultdef{bird_A_bases-evhuber}{mid_psnr}{34.20}{0.21}{3}
\resultdef{bird_A_bases-evhuber}{mid_ssim}{0.910}{0.001}{3}
\resultdef{bird_A_bases-evhuber}{n_dynamic}{24758}{1185}{3}
\resultdef{bird_A_bases-evhuber}{n_static}{44888}{620}{3}
\resultdef{bird_A_bases-evhuber}{psnr}{34.05}{0.19}{3}
\resultdef{bird_A_bases-evhuber}{ssim}{0.909}{0.001}{3}
\resultdef{bird_A_bases-evhuber}{train_minutes}{51}{30}{3}
\resultdef{bird_A_bases-evhuber-cgrad}{iter_ms_p50}{87}{2}{3}
\resultdef{bird_A_bases-evhuber-cgrad}{iter_ms_p95}{100}{1}{3}
\resultdef{bird_A_bases-evhuber-cgrad}{lpips}{0.058}{0.000}{3}
\resultdef{bird_A_bases-evhuber-cgrad}{mask_lpips}{0.138}{0.002}{3}
\resultdef{bird_A_bases-evhuber-cgrad}{mask_psnr}{27.85}{0.15}{3}
\resultdef{bird_A_bases-evhuber-cgrad}{mask_ssim}{0.799}{0.001}{3}
\resultdef{bird_A_bases-evhuber-cgrad}{mid_lpips}{0.057}{0.000}{3}
\resultdef{bird_A_bases-evhuber-cgrad}{mid_mask_lpips}{0.134}{0.002}{3}
\resultdef{bird_A_bases-evhuber-cgrad}{mid_mask_psnr}{28.06}{0.15}{3}
\resultdef{bird_A_bases-evhuber-cgrad}{mid_mask_ssim}{0.803}{0.001}{3}
\resultdef{bird_A_bases-evhuber-cgrad}{mid_psnr}{34.40}{0.16}{3}
\resultdef{bird_A_bases-evhuber-cgrad}{mid_ssim}{0.910}{0.001}{3}
\resultdef{bird_A_bases-evhuber-cgrad}{n_dynamic}{23375}{3012}{3}
\resultdef{bird_A_bases-evhuber-cgrad}{n_static}{50000}{3351}{3}
\resultdef{bird_A_bases-evhuber-cgrad}{psnr}{34.24}{0.14}{3}
\resultdef{bird_A_bases-evhuber-cgrad}{ssim}{0.910}{0.001}{3}
\resultdef{bird_A_bases-evhuber-cgrad}{train_minutes}{39}{1}{3}
\resultdef{bird_A_bases-evhuber-mft01}{iter_ms_p50}{88}{3}{3}
\resultdef{bird_A_bases-evhuber-mft01}{iter_ms_p95}{101}{4}{3}
\resultdef{bird_A_bases-evhuber-mft01}{lpips}{0.062}{0.001}{3}
\resultdef{bird_A_bases-evhuber-mft01}{mask_lpips}{0.150}{0.002}{3}
\resultdef{bird_A_bases-evhuber-mft01}{mask_psnr}{26.54}{0.05}{3}
\resultdef{bird_A_bases-evhuber-mft01}{mask_ssim}{0.792}{0.001}{3}
\resultdef{bird_A_bases-evhuber-mft01}{mid_lpips}{0.061}{0.001}{3}
\resultdef{bird_A_bases-evhuber-mft01}{mid_mask_lpips}{0.146}{0.002}{3}
\resultdef{bird_A_bases-evhuber-mft01}{mid_mask_psnr}{26.73}{0.06}{3}
\resultdef{bird_A_bases-evhuber-mft01}{mid_mask_ssim}{0.796}{0.001}{3}
\resultdef{bird_A_bases-evhuber-mft01}{mid_psnr}{33.41}{0.10}{3}
\resultdef{bird_A_bases-evhuber-mft01}{mid_ssim}{0.909}{0.001}{3}
\resultdef{bird_A_bases-evhuber-mft01}{n_dynamic}{27846}{2067}{3}
\resultdef{bird_A_bases-evhuber-mft01}{n_static}{51250}{1035}{3}
\resultdef{bird_A_bases-evhuber-mft01}{psnr}{33.27}{0.09}{3}
\resultdef{bird_A_bases-evhuber-mft01}{ssim}{0.908}{0.001}{3}
\resultdef{bird_A_bases-evhuber-mft01}{train_minutes}{40}{1}{3}
\resultdef{bird_A_bases-exp10}{iter_ms_p50}{121}{22}{3}
\resultdef{bird_A_bases-exp10}{iter_ms_p95}{187}{27}{3}
\resultdef{bird_A_bases-exp10}{lpips}{0.058}{0.001}{3}
\resultdef{bird_A_bases-exp10}{mask_lpips}{0.143}{0.003}{3}
\resultdef{bird_A_bases-exp10}{mask_psnr}{26.33}{0.14}{3}
\resultdef{bird_A_bases-exp10}{mask_ssim}{0.786}{0.004}{3}
\resultdef{bird_A_bases-exp10}{mid_lpips}{0.058}{0.001}{3}
\resultdef{bird_A_bases-exp10}{mid_mask_lpips}{0.140}{0.004}{3}
\resultdef{bird_A_bases-exp10}{mid_mask_psnr}{26.48}{0.16}{3}
\resultdef{bird_A_bases-exp10}{mid_mask_ssim}{0.789}{0.005}{3}
\resultdef{bird_A_bases-exp10}{mid_psnr}{33.55}{0.05}{3}
\resultdef{bird_A_bases-exp10}{mid_ssim}{0.910}{0.001}{3}
\resultdef{bird_A_bases-exp10}{n_dynamic}{23202}{2008}{3}
\resultdef{bird_A_bases-exp10}{n_static}{41476}{3786}{3}
\resultdef{bird_A_bases-exp10}{psnr}{33.45}{0.03}{3}
\resultdef{bird_A_bases-exp10}{ssim}{0.909}{0.001}{3}
\resultdef{bird_A_bases-exp10}{train_minutes}{61}{10}{3}
\resultdef{bird_A_bases-lr10}{iter_ms_p50}{66}{}{1}
\resultdef{bird_A_bases-lr10}{iter_ms_p95}{147}{}{1}
\resultdef{bird_A_bases-lr10}{lpips}{0.061}{}{1}
\resultdef{bird_A_bases-lr10}{mask_lpips}{0.155}{}{1}
\resultdef{bird_A_bases-lr10}{mask_psnr}{24.49}{}{1}
\resultdef{bird_A_bases-lr10}{mask_ssim}{0.753}{}{1}
\resultdef{bird_A_bases-lr10}{mid_lpips}{0.061}{}{1}
\resultdef{bird_A_bases-lr10}{mid_mask_lpips}{0.151}{}{1}
\resultdef{bird_A_bases-lr10}{mid_mask_psnr}{24.57}{}{1}
\resultdef{bird_A_bases-lr10}{mid_mask_ssim}{0.754}{}{1}
\resultdef{bird_A_bases-lr10}{mid_psnr}{32.64}{}{1}
\resultdef{bird_A_bases-lr10}{mid_ssim}{0.907}{}{1}
\resultdef{bird_A_bases-lr10}{n_dynamic}{6758}{}{1}
\resultdef{bird_A_bases-lr10}{n_static}{50587}{}{1}
\resultdef{bird_A_bases-lr10}{psnr}{32.58}{}{1}
\resultdef{bird_A_bases-lr10}{ssim}{0.907}{}{1}
\resultdef{bird_A_bases-lr10}{train_minutes}{39}{}{1}
\resultdef{bird_A_bases-mft001}{iter_ms_p50}{33}{1}{3}
\resultdef{bird_A_bases-mft001}{iter_ms_p95}{35}{1}{3}
\resultdef{bird_A_bases-mft001}{lpips}{0.058}{0.000}{3}
\resultdef{bird_A_bases-mft001}{mask_lpips}{0.144}{0.002}{3}
\resultdef{bird_A_bases-mft001}{mask_psnr}{26.08}{0.22}{3}
\resultdef{bird_A_bases-mft001}{mask_ssim}{0.785}{0.005}{3}
\resultdef{bird_A_bases-mft001}{mid_lpips}{0.058}{0.000}{3}
\resultdef{bird_A_bases-mft001}{mid_mask_lpips}{0.141}{0.002}{3}
\resultdef{bird_A_bases-mft001}{mid_mask_psnr}{26.21}{0.23}{3}
\resultdef{bird_A_bases-mft001}{mid_mask_ssim}{0.788}{0.005}{3}
\resultdef{bird_A_bases-mft001}{mid_psnr}{33.42}{0.16}{3}
\resultdef{bird_A_bases-mft001}{mid_ssim}{0.910}{0.001}{3}
\resultdef{bird_A_bases-mft001}{n_dynamic}{21943}{1158}{3}
\resultdef{bird_A_bases-mft001}{n_static}{41661}{1538}{3}
\resultdef{bird_A_bases-mft001}{psnr}{33.33}{0.14}{3}
\resultdef{bird_A_bases-mft001}{ssim}{0.909}{0.001}{3}
\resultdef{bird_A_bases-mft001}{train_minutes}{16}{1}{3}
\resultdef{bird_A_bases-mft01}{iter_ms_p50}{34}{1}{3}
\resultdef{bird_A_bases-mft01}{iter_ms_p95}{36}{1}{3}
\resultdef{bird_A_bases-mft01}{lpips}{0.063}{0.001}{3}
\resultdef{bird_A_bases-mft01}{mask_lpips}{0.162}{0.001}{3}
\resultdef{bird_A_bases-mft01}{mask_psnr}{25.15}{0.16}{3}
\resultdef{bird_A_bases-mft01}{mask_ssim}{0.779}{0.002}{3}
\resultdef{bird_A_bases-mft01}{mid_lpips}{0.063}{0.001}{3}
\resultdef{bird_A_bases-mft01}{mid_mask_lpips}{0.158}{0.002}{3}
\resultdef{bird_A_bases-mft01}{mid_mask_psnr}{25.32}{0.14}{3}
\resultdef{bird_A_bases-mft01}{mid_mask_ssim}{0.782}{0.002}{3}
\resultdef{bird_A_bases-mft01}{mid_psnr}{32.53}{0.16}{3}
\resultdef{bird_A_bases-mft01}{mid_ssim}{0.908}{0.001}{3}
\resultdef{bird_A_bases-mft01}{n_dynamic}{22123}{846}{3}
\resultdef{bird_A_bases-mft01}{n_static}{49902}{1905}{3}
\resultdef{bird_A_bases-mft01}{psnr}{32.40}{0.12}{3}
\resultdef{bird_A_bases-mft01}{ssim}{0.907}{0.001}{3}
\resultdef{bird_A_bases-mft01}{train_minutes}{16}{0}{3}
\resultdef{bird_A_bases-nasg}{iter_ms_p50}{22}{1}{3}
\resultdef{bird_A_bases-nasg}{iter_ms_p95}{24}{1}{3}
\resultdef{bird_A_bases-nasg}{lpips}{0.059}{0.001}{3}
\resultdef{bird_A_bases-nasg}{mask_lpips}{0.144}{0.004}{3}
\resultdef{bird_A_bases-nasg}{mask_psnr}{26.25}{0.23}{3}
\resultdef{bird_A_bases-nasg}{mask_ssim}{0.785}{0.004}{3}
\resultdef{bird_A_bases-nasg}{mid_lpips}{0.058}{0.001}{3}
\resultdef{bird_A_bases-nasg}{mid_mask_lpips}{0.141}{0.004}{3}
\resultdef{bird_A_bases-nasg}{mid_mask_psnr}{26.38}{0.22}{3}
\resultdef{bird_A_bases-nasg}{mid_mask_ssim}{0.788}{0.004}{3}
\resultdef{bird_A_bases-nasg}{mid_psnr}{33.51}{0.17}{3}
\resultdef{bird_A_bases-nasg}{mid_ssim}{0.910}{0.001}{3}
\resultdef{bird_A_bases-nasg}{n_dynamic}{21017}{949}{3}
\resultdef{bird_A_bases-nasg}{n_static}{43722}{2002}{3}
\resultdef{bird_A_bases-nasg}{psnr}{33.41}{0.18}{3}
\resultdef{bird_A_bases-nasg}{ssim}{0.909}{0.001}{3}
\resultdef{bird_A_bases-nasg}{train_minutes}{11}{0}{3}
\resultdef{bird_A_bases-sh_local}{iter_ms_p50}{23}{0}{3}
\resultdef{bird_A_bases-sh_local}{iter_ms_p95}{26}{1}{3}
\resultdef{bird_A_bases-sh_local}{lpips}{0.058}{0.001}{3}
\resultdef{bird_A_bases-sh_local}{mask_lpips}{0.143}{0.006}{3}
\resultdef{bird_A_bases-sh_local}{mask_psnr}{26.19}{0.15}{3}
\resultdef{bird_A_bases-sh_local}{mask_ssim}{0.786}{0.002}{3}
\resultdef{bird_A_bases-sh_local}{mid_lpips}{0.058}{0.001}{3}
\resultdef{bird_A_bases-sh_local}{mid_mask_lpips}{0.139}{0.006}{3}
\resultdef{bird_A_bases-sh_local}{mid_mask_psnr}{26.35}{0.14}{3}
\resultdef{bird_A_bases-sh_local}{mid_mask_ssim}{0.789}{0.002}{3}
\resultdef{bird_A_bases-sh_local}{mid_psnr}{33.45}{0.14}{3}
\resultdef{bird_A_bases-sh_local}{mid_ssim}{0.910}{0.000}{3}
\resultdef{bird_A_bases-sh_local}{n_dynamic}{20991}{649}{3}
\resultdef{bird_A_bases-sh_local}{n_static}{44036}{5909}{3}
\resultdef{bird_A_bases-sh_local}{psnr}{33.34}{0.14}{3}
\resultdef{bird_A_bases-sh_local}{ssim}{0.910}{0.000}{3}
\resultdef{bird_A_bases-sh_local}{train_minutes}{11}{0}{3}
\resultdef{bird_A_bases-zone}{iter_ms_p50}{36}{27}{3}
\resultdef{bird_A_bases-zone}{iter_ms_p95}{50}{46}{3}
\resultdef{bird_A_bases-zone}{lpips}{0.063}{0.001}{3}
\resultdef{bird_A_bases-zone}{mask_lpips}{0.150}{0.003}{3}
\resultdef{bird_A_bases-zone}{mask_psnr}{25.81}{0.04}{3}
\resultdef{bird_A_bases-zone}{mask_ssim}{0.776}{0.001}{3}
\resultdef{bird_A_bases-zone}{mid_lpips}{0.062}{0.001}{3}
\resultdef{bird_A_bases-zone}{mid_mask_lpips}{0.146}{0.003}{3}
\resultdef{bird_A_bases-zone}{mid_mask_psnr}{25.95}{0.01}{3}
\resultdef{bird_A_bases-zone}{mid_mask_ssim}{0.779}{0.002}{3}
\resultdef{bird_A_bases-zone}{mid_psnr}{31.80}{0.19}{3}
\resultdef{bird_A_bases-zone}{mid_ssim}{0.895}{0.003}{3}
\resultdef{bird_A_bases-zone}{n_dynamic}{52316}{1961}{3}
\resultdef{bird_A_bases-zone}{n_static}{16424}{3327}{3}
\resultdef{bird_A_bases-zone}{psnr}{31.69}{0.18}{3}
\resultdef{bird_A_bases-zone}{ssim}{0.894}{0.003}{3}
\resultdef{bird_A_bases-zone}{train_minutes}{19}{14}{3}
\resultdef{bird_A_dddm}{iter_ms_p50}{22}{8}{3}
\resultdef{bird_A_dddm}{iter_ms_p95}{28}{13}{3}
\resultdef{bird_A_dddm}{lpips}{0.061}{0.001}{3}
\resultdef{bird_A_dddm}{mask_lpips}{0.158}{0.004}{3}
\resultdef{bird_A_dddm}{mask_psnr}{25.98}{0.12}{3}
\resultdef{bird_A_dddm}{mask_ssim}{0.787}{0.001}{3}
\resultdef{bird_A_dddm}{mid_lpips}{0.061}{0.001}{3}
\resultdef{bird_A_dddm}{mid_mask_lpips}{0.154}{0.003}{3}
\resultdef{bird_A_dddm}{mid_mask_psnr}{26.12}{0.09}{3}
\resultdef{bird_A_dddm}{mid_mask_ssim}{0.789}{0.001}{3}
\resultdef{bird_A_dddm}{mid_psnr}{33.56}{0.06}{3}
\resultdef{bird_A_dddm}{mid_ssim}{0.912}{0.000}{3}
\resultdef{bird_A_dddm}{n_dynamic}{33313}{4627}{3}
\resultdef{bird_A_dddm}{n_static}{41988}{3019}{3}
\resultdef{bird_A_dddm}{psnr}{33.46}{0.07}{3}
\resultdef{bird_A_dddm}{ssim}{0.911}{0.000}{3}
\resultdef{bird_A_dddm}{train_minutes}{11}{4}{3}
\resultdef{bird_A_mlp}{iter_ms_p50}{26}{6}{3}
\resultdef{bird_A_mlp}{iter_ms_p95}{32}{12}{3}
\resultdef{bird_A_mlp}{lpips}{0.066}{0.001}{3}
\resultdef{bird_A_mlp}{mask_lpips}{0.176}{0.006}{3}
\resultdef{bird_A_mlp}{mask_psnr}{26.28}{0.34}{3}
\resultdef{bird_A_mlp}{mask_ssim}{0.789}{0.003}{3}
\resultdef{bird_A_mlp}{mid_lpips}{0.065}{0.002}{3}
\resultdef{bird_A_mlp}{mid_mask_lpips}{0.171}{0.007}{3}
\resultdef{bird_A_mlp}{mid_mask_psnr}{26.47}{0.39}{3}
\resultdef{bird_A_mlp}{mid_mask_ssim}{0.791}{0.004}{3}
\resultdef{bird_A_mlp}{mid_psnr}{33.62}{0.24}{3}
\resultdef{bird_A_mlp}{mid_ssim}{0.911}{0.000}{3}
\resultdef{bird_A_mlp}{n_dynamic}{15407}{2849}{3}
\resultdef{bird_A_mlp}{n_static}{56562}{4365}{3}
\resultdef{bird_A_mlp}{psnr}{33.45}{0.20}{3}
\resultdef{bird_A_mlp}{ssim}{0.911}{0.000}{3}
\resultdef{bird_A_mlp}{train_minutes}{13}{3}{3}
\resultdef{bird_A_mlp-alldyn}{iter_ms_p50}{50}{26}{3}
\resultdef{bird_A_mlp-alldyn}{iter_ms_p95}{61}{40}{3}
\resultdef{bird_A_mlp-alldyn}{lpips}{0.061}{0.001}{3}
\resultdef{bird_A_mlp-alldyn}{mask_lpips}{0.160}{0.004}{3}
\resultdef{bird_A_mlp-alldyn}{mask_psnr}{26.95}{0.25}{3}
\resultdef{bird_A_mlp-alldyn}{mask_ssim}{0.793}{0.003}{3}
\resultdef{bird_A_mlp-alldyn}{mid_lpips}{0.061}{0.001}{3}
\resultdef{bird_A_mlp-alldyn}{mid_mask_lpips}{0.157}{0.004}{3}
\resultdef{bird_A_mlp-alldyn}{mid_mask_psnr}{27.13}{0.28}{3}
\resultdef{bird_A_mlp-alldyn}{mid_mask_ssim}{0.797}{0.003}{3}
\resultdef{bird_A_mlp-alldyn}{mid_psnr}{34.19}{0.21}{3}
\resultdef{bird_A_mlp-alldyn}{mid_ssim}{0.912}{0.001}{3}
\resultdef{bird_A_mlp-alldyn}{n_dynamic}{72939}{6412}{3}
\resultdef{bird_A_mlp-alldyn}{n_static}{1}{0}{3}
\resultdef{bird_A_mlp-alldyn}{psnr}{34.06}{0.20}{3}
\resultdef{bird_A_mlp-alldyn}{ssim}{0.912}{0.001}{3}
\resultdef{bird_A_mlp-alldyn}{train_minutes}{25}{14}{3}
\resultdef{bird_A_mlp-alldyn-evanchor}{iter_ms_p50}{91}{}{1}
\resultdef{bird_A_mlp-alldyn-evanchor}{iter_ms_p95}{129}{}{1}
\resultdef{bird_A_mlp-alldyn-evanchor}{lpips}{0.085}{}{1}
\resultdef{bird_A_mlp-alldyn-evanchor}{mask_lpips}{0.204}{}{1}
\resultdef{bird_A_mlp-alldyn-evanchor}{mask_psnr}{26.91}{}{1}
\resultdef{bird_A_mlp-alldyn-evanchor}{mask_ssim}{0.782}{}{1}
\resultdef{bird_A_mlp-alldyn-evanchor}{mid_lpips}{0.083}{}{1}
\resultdef{bird_A_mlp-alldyn-evanchor}{mid_mask_lpips}{0.199}{}{1}
\resultdef{bird_A_mlp-alldyn-evanchor}{mid_mask_psnr}{27.13}{}{1}
\resultdef{bird_A_mlp-alldyn-evanchor}{mid_mask_ssim}{0.786}{}{1}
\resultdef{bird_A_mlp-alldyn-evanchor}{mid_psnr}{33.03}{}{1}
\resultdef{bird_A_mlp-alldyn-evanchor}{mid_ssim}{0.900}{}{1}
\resultdef{bird_A_mlp-alldyn-evanchor}{n_dynamic}{107190}{}{1}
\resultdef{bird_A_mlp-alldyn-evanchor}{n_static}{1}{}{1}
\resultdef{bird_A_mlp-alldyn-evanchor}{psnr}{32.87}{}{1}
\resultdef{bird_A_mlp-alldyn-evanchor}{ssim}{0.899}{}{1}
\resultdef{bird_A_mlp-alldyn-evanchor}{train_minutes}{45}{}{1}
\resultdef{bird_A_mlp-alldyn-evhuber}{iter_ms_p50}{150}{8}{3}
\resultdef{bird_A_mlp-alldyn-evhuber}{iter_ms_p95}{214}{79}{3}
\resultdef{bird_A_mlp-alldyn-evhuber}{lpips}{0.067}{0.009}{3}
\resultdef{bird_A_mlp-alldyn-evhuber}{mask_lpips}{0.171}{0.018}{3}
\resultdef{bird_A_mlp-alldyn-evhuber}{mask_psnr}{27.09}{0.46}{3}
\resultdef{bird_A_mlp-alldyn-evhuber}{mask_ssim}{0.790}{0.008}{3}
\resultdef{bird_A_mlp-alldyn-evhuber}{mid_lpips}{0.066}{0.009}{3}
\resultdef{bird_A_mlp-alldyn-evhuber}{mid_mask_lpips}{0.166}{0.017}{3}
\resultdef{bird_A_mlp-alldyn-evhuber}{mid_mask_psnr}{27.30}{0.44}{3}
\resultdef{bird_A_mlp-alldyn-evhuber}{mid_mask_ssim}{0.793}{0.007}{3}
\resultdef{bird_A_mlp-alldyn-evhuber}{mid_psnr}{34.09}{0.69}{3}
\resultdef{bird_A_mlp-alldyn-evhuber}{mid_ssim}{0.909}{0.004}{3}
\resultdef{bird_A_mlp-alldyn-evhuber}{n_dynamic}{88664}{8975}{3}
\resultdef{bird_A_mlp-alldyn-evhuber}{n_static}{1}{0}{3}
\resultdef{bird_A_mlp-alldyn-evhuber}{psnr}{33.93}{0.72}{3}
\resultdef{bird_A_mlp-alldyn-evhuber}{ssim}{0.909}{0.004}{3}
\resultdef{bird_A_mlp-alldyn-evhuber}{train_minutes}{74}{11}{3}
\resultdef{bird_A_mlp-curr}{iter_ms_p50}{52}{}{1}
\resultdef{bird_A_mlp-curr}{iter_ms_p95}{90}{}{1}
\resultdef{bird_A_mlp-curr}{lpips}{0.074}{}{1}
\resultdef{bird_A_mlp-curr}{mask_lpips}{0.195}{}{1}
\resultdef{bird_A_mlp-curr}{mask_psnr}{24.14}{}{1}
\resultdef{bird_A_mlp-curr}{mask_ssim}{0.755}{}{1}
\resultdef{bird_A_mlp-curr}{mid_lpips}{0.073}{}{1}
\resultdef{bird_A_mlp-curr}{mid_mask_lpips}{0.193}{}{1}
\resultdef{bird_A_mlp-curr}{mid_mask_psnr}{24.27}{}{1}
\resultdef{bird_A_mlp-curr}{mid_mask_ssim}{0.759}{}{1}
\resultdef{bird_A_mlp-curr}{mid_psnr}{31.84}{}{1}
\resultdef{bird_A_mlp-curr}{mid_ssim}{0.906}{}{1}
\resultdef{bird_A_mlp-curr}{n_dynamic}{15906}{}{1}
\resultdef{bird_A_mlp-curr}{n_static}{176285}{}{1}
\resultdef{bird_A_mlp-curr}{psnr}{31.71}{}{1}
\resultdef{bird_A_mlp-curr}{ssim}{0.905}{}{1}
\resultdef{bird_A_mlp-curr}{train_minutes}{28}{}{1}
\resultdef{bird_A_mlp-zone}{iter_ms_p50}{42}{26}{3}
\resultdef{bird_A_mlp-zone}{iter_ms_p95}{51}{37}{3}
\resultdef{bird_A_mlp-zone}{lpips}{0.065}{0.001}{3}
\resultdef{bird_A_mlp-zone}{mask_lpips}{0.174}{0.004}{3}
\resultdef{bird_A_mlp-zone}{mask_psnr}{26.45}{0.13}{3}
\resultdef{bird_A_mlp-zone}{mask_ssim}{0.788}{0.001}{3}
\resultdef{bird_A_mlp-zone}{mid_lpips}{0.064}{0.000}{3}
\resultdef{bird_A_mlp-zone}{mid_mask_lpips}{0.168}{0.003}{3}
\resultdef{bird_A_mlp-zone}{mid_mask_psnr}{26.66}{0.12}{3}
\resultdef{bird_A_mlp-zone}{mid_mask_ssim}{0.791}{0.001}{3}
\resultdef{bird_A_mlp-zone}{mid_psnr}{33.81}{0.13}{3}
\resultdef{bird_A_mlp-zone}{mid_ssim}{0.911}{0.000}{3}
\resultdef{bird_A_mlp-zone}{n_dynamic}{41805}{840}{3}
\resultdef{bird_A_mlp-zone}{n_static}{24972}{1069}{3}
\resultdef{bird_A_mlp-zone}{psnr}{33.64}{0.15}{3}
\resultdef{bird_A_mlp-zone}{ssim}{0.911}{0.000}{3}
\resultdef{bird_A_mlp-zone}{train_minutes}{22}{14}{3}
\resultdef{bird_A_stg32}{iter_ms_p50}{33}{16}{3}
\resultdef{bird_A_stg32}{iter_ms_p95}{51}{40}{3}
\resultdef{bird_A_stg32}{lpips}{0.061}{0.001}{3}
\resultdef{bird_A_stg32}{mask_lpips}{0.159}{0.003}{3}
\resultdef{bird_A_stg32}{mask_psnr}{26.24}{0.29}{3}
\resultdef{bird_A_stg32}{mask_ssim}{0.791}{0.003}{3}
\resultdef{bird_A_stg32}{mid_lpips}{0.060}{0.001}{3}
\resultdef{bird_A_stg32}{mid_mask_lpips}{0.155}{0.002}{3}
\resultdef{bird_A_stg32}{mid_mask_psnr}{26.42}{0.22}{3}
\resultdef{bird_A_stg32}{mid_mask_ssim}{0.794}{0.002}{3}
\resultdef{bird_A_stg32}{mid_psnr}{33.86}{0.20}{3}
\resultdef{bird_A_stg32}{mid_ssim}{0.912}{0.000}{3}
\resultdef{bird_A_stg32}{n_dynamic}{118272}{5681}{3}
\resultdef{bird_A_stg32}{n_static}{38903}{760}{3}
\resultdef{bird_A_stg32}{psnr}{33.70}{0.30}{3}
\resultdef{bird_A_stg32}{ssim}{0.912}{0.001}{3}
\resultdef{bird_A_stg32}{train_minutes}{17}{10}{3}
\resultdef{bird_B_bases}{iter_ms_p50}{35}{23}{3}
\resultdef{bird_B_bases}{iter_ms_p95}{68}{76}{3}
\resultdef{bird_B_bases}{lpips}{0.062}{0.001}{3}
\resultdef{bird_B_bases}{mask_lpips}{0.143}{0.002}{3}
\resultdef{bird_B_bases}{mask_psnr}{24.38}{0.12}{3}
\resultdef{bird_B_bases}{mask_ssim}{0.737}{0.002}{3}
\resultdef{bird_B_bases}{mid_lpips}{0.069}{0.002}{3}
\resultdef{bird_B_bases}{mid_mask_lpips}{0.167}{0.002}{3}
\resultdef{bird_B_bases}{mid_mask_psnr}{23.61}{0.15}{3}
\resultdef{bird_B_bases}{mid_mask_ssim}{0.724}{0.003}{3}
\resultdef{bird_B_bases}{mid_psnr}{30.95}{0.15}{3}
\resultdef{bird_B_bases}{mid_ssim}{0.899}{0.001}{3}
\resultdef{bird_B_bases}{n_dynamic}{20189}{2229}{3}
\resultdef{bird_B_bases}{n_static}{72701}{3362}{3}
\resultdef{bird_B_bases}{psnr}{31.75}{0.10}{3}
\resultdef{bird_B_bases}{ssim}{0.902}{0.001}{3}
\resultdef{bird_B_bases}{train_minutes}{21}{18}{3}
\resultdef{bird_B_bases-evL1-cgrad}{iter_ms_p50}{93}{1}{3}
\resultdef{bird_B_bases-evL1-cgrad}{iter_ms_p95}{107}{1}{3}
\resultdef{bird_B_bases-evL1-cgrad}{lpips}{0.055}{0.001}{3}
\resultdef{bird_B_bases-evL1-cgrad}{mask_lpips}{0.118}{0.002}{3}
\resultdef{bird_B_bases-evL1-cgrad}{mask_psnr}{27.90}{0.09}{3}
\resultdef{bird_B_bases-evL1-cgrad}{mask_ssim}{0.790}{0.001}{3}
\resultdef{bird_B_bases-evL1-cgrad}{mid_lpips}{0.057}{0.001}{3}
\resultdef{bird_B_bases-evL1-cgrad}{mid_mask_lpips}{0.127}{0.002}{3}
\resultdef{bird_B_bases-evL1-cgrad}{mid_mask_psnr}{27.37}{0.09}{3}
\resultdef{bird_B_bases-evL1-cgrad}{mid_mask_ssim}{0.779}{0.001}{3}
\resultdef{bird_B_bases-evL1-cgrad}{mid_psnr}{33.81}{0.06}{3}
\resultdef{bird_B_bases-evL1-cgrad}{mid_ssim}{0.905}{0.000}{3}
\resultdef{bird_B_bases-evL1-cgrad}{n_dynamic}{22002}{399}{3}
\resultdef{bird_B_bases-evL1-cgrad}{n_static}{59957}{5569}{3}
\resultdef{bird_B_bases-evL1-cgrad}{psnr}{34.19}{0.06}{3}
\resultdef{bird_B_bases-evL1-cgrad}{ssim}{0.907}{0.000}{3}
\resultdef{bird_B_bases-evL1-cgrad}{train_minutes}{41}{0}{3}
\resultdef{bird_B_bases-evanchor}{iter_ms_p50}{62}{34}{3}
\resultdef{bird_B_bases-evanchor}{iter_ms_p95}{99}{80}{3}
\resultdef{bird_B_bases-evanchor}{lpips}{0.063}{0.002}{3}
\resultdef{bird_B_bases-evanchor}{mask_lpips}{0.137}{0.006}{3}
\resultdef{bird_B_bases-evanchor}{mask_psnr}{27.49}{0.05}{3}
\resultdef{bird_B_bases-evanchor}{mask_ssim}{0.786}{0.002}{3}
\resultdef{bird_B_bases-evanchor}{mid_lpips}{0.066}{0.001}{3}
\resultdef{bird_B_bases-evanchor}{mid_mask_lpips}{0.149}{0.005}{3}
\resultdef{bird_B_bases-evanchor}{mid_mask_psnr}{26.77}{0.08}{3}
\resultdef{bird_B_bases-evanchor}{mid_mask_ssim}{0.773}{0.002}{3}
\resultdef{bird_B_bases-evanchor}{mid_psnr}{33.11}{0.09}{3}
\resultdef{bird_B_bases-evanchor}{mid_ssim}{0.902}{0.001}{3}
\resultdef{bird_B_bases-evanchor}{n_dynamic}{26476}{2162}{3}
\resultdef{bird_B_bases-evanchor}{n_static}{73837}{4740}{3}
\resultdef{bird_B_bases-evanchor}{psnr}{33.54}{0.09}{3}
\resultdef{bird_B_bases-evanchor}{ssim}{0.903}{0.001}{3}
\resultdef{bird_B_bases-evanchor}{train_minutes}{31}{19}{3}
\resultdef{bird_B_bases-evchain}{iter_ms_p50}{99}{38}{3}
\resultdef{bird_B_bases-evchain}{iter_ms_p95}{145}{96}{3}
\resultdef{bird_B_bases-evchain}{lpips}{0.058}{0.001}{3}
\resultdef{bird_B_bases-evchain}{mask_lpips}{0.123}{0.002}{3}
\resultdef{bird_B_bases-evchain}{mask_psnr}{27.67}{0.11}{3}
\resultdef{bird_B_bases-evchain}{mask_ssim}{0.787}{0.001}{3}
\resultdef{bird_B_bases-evchain}{mid_lpips}{0.060}{0.001}{3}
\resultdef{bird_B_bases-evchain}{mid_mask_lpips}{0.132}{0.002}{3}
\resultdef{bird_B_bases-evchain}{mid_mask_psnr}{27.10}{0.13}{3}
\resultdef{bird_B_bases-evchain}{mid_mask_ssim}{0.776}{0.001}{3}
\resultdef{bird_B_bases-evchain}{mid_psnr}{33.47}{0.14}{3}
\resultdef{bird_B_bases-evchain}{mid_ssim}{0.903}{0.001}{3}
\resultdef{bird_B_bases-evchain}{n_dynamic}{24063}{284}{3}
\resultdef{bird_B_bases-evchain}{n_static}{64382}{2745}{3}
\resultdef{bird_B_bases-evchain}{psnr}{33.85}{0.12}{3}
\resultdef{bird_B_bases-evchain}{ssim}{0.905}{0.001}{3}
\resultdef{bird_B_bases-evchain}{train_minutes}{48}{23}{3}
\resultdef{bird_B_bases-evhuber}{iter_ms_p50}{89}{20}{3}
\resultdef{bird_B_bases-evhuber}{iter_ms_p95}{106}{28}{3}
\resultdef{bird_B_bases-evhuber}{lpips}{0.055}{0.001}{3}
\resultdef{bird_B_bases-evhuber}{mask_lpips}{0.121}{0.002}{3}
\resultdef{bird_B_bases-evhuber}{mask_psnr}{27.42}{0.18}{3}
\resultdef{bird_B_bases-evhuber}{mask_ssim}{0.780}{0.001}{3}
\resultdef{bird_B_bases-evhuber}{mid_lpips}{0.059}{0.001}{3}
\resultdef{bird_B_bases-evhuber}{mid_mask_lpips}{0.134}{0.002}{3}
\resultdef{bird_B_bases-evhuber}{mid_mask_psnr}{26.71}{0.16}{3}
\resultdef{bird_B_bases-evhuber}{mid_mask_ssim}{0.766}{0.001}{3}
\resultdef{bird_B_bases-evhuber}{mid_psnr}{33.41}{0.08}{3}
\resultdef{bird_B_bases-evhuber}{mid_ssim}{0.904}{0.001}{3}
\resultdef{bird_B_bases-evhuber}{n_dynamic}{22636}{1407}{3}
\resultdef{bird_B_bases-evhuber}{n_static}{60624}{4030}{3}
\resultdef{bird_B_bases-evhuber}{psnr}{33.93}{0.07}{3}
\resultdef{bird_B_bases-evhuber}{ssim}{0.906}{0.000}{3}
\resultdef{bird_B_bases-evhuber}{train_minutes}{40}{9}{3}
\resultdef{bird_B_bases-evhuber-cgrad}{iter_ms_p50}{87}{1}{3}
\resultdef{bird_B_bases-evhuber-cgrad}{iter_ms_p95}{101}{1}{3}
\resultdef{bird_B_bases-evhuber-cgrad}{lpips}{0.054}{0.000}{3}
\resultdef{bird_B_bases-evhuber-cgrad}{mask_lpips}{0.119}{0.002}{3}
\resultdef{bird_B_bases-evhuber-cgrad}{mask_psnr}{27.56}{0.05}{3}
\resultdef{bird_B_bases-evhuber-cgrad}{mask_ssim}{0.782}{0.002}{3}
\resultdef{bird_B_bases-evhuber-cgrad}{mid_lpips}{0.057}{0.000}{3}
\resultdef{bird_B_bases-evhuber-cgrad}{mid_mask_lpips}{0.133}{0.002}{3}
\resultdef{bird_B_bases-evhuber-cgrad}{mid_mask_psnr}{26.83}{0.03}{3}
\resultdef{bird_B_bases-evhuber-cgrad}{mid_mask_ssim}{0.768}{0.002}{3}
\resultdef{bird_B_bases-evhuber-cgrad}{mid_psnr}{33.67}{0.09}{3}
\resultdef{bird_B_bases-evhuber-cgrad}{mid_ssim}{0.905}{0.001}{3}
\resultdef{bird_B_bases-evhuber-cgrad}{n_dynamic}{21245}{1141}{3}
\resultdef{bird_B_bases-evhuber-cgrad}{n_static}{66724}{2930}{3}
\resultdef{bird_B_bases-evhuber-cgrad}{psnr}{34.20}{0.08}{3}
\resultdef{bird_B_bases-evhuber-cgrad}{ssim}{0.907}{0.001}{3}
\resultdef{bird_B_bases-evhuber-cgrad}{train_minutes}{39}{0}{3}
\resultdef{bird_B_dddm}{iter_ms_p50}{35}{28}{3}
\resultdef{bird_B_dddm}{iter_ms_p95}{54}{57}{3}
\resultdef{bird_B_dddm}{lpips}{0.066}{0.001}{3}
\resultdef{bird_B_dddm}{mask_lpips}{0.153}{0.002}{3}
\resultdef{bird_B_dddm}{mask_psnr}{23.90}{0.13}{3}
\resultdef{bird_B_dddm}{mask_ssim}{0.719}{0.001}{3}
\resultdef{bird_B_dddm}{mid_lpips}{0.073}{0.001}{3}
\resultdef{bird_B_dddm}{mid_mask_lpips}{0.174}{0.003}{3}
\resultdef{bird_B_dddm}{mid_mask_psnr}{23.02}{0.18}{3}
\resultdef{bird_B_dddm}{mid_mask_ssim}{0.702}{0.000}{3}
\resultdef{bird_B_dddm}{mid_psnr}{30.39}{0.22}{3}
\resultdef{bird_B_dddm}{mid_ssim}{0.895}{0.000}{3}
\resultdef{bird_B_dddm}{n_dynamic}{29165}{5893}{3}
\resultdef{bird_B_dddm}{n_static}{84691}{9063}{3}
\resultdef{bird_B_dddm}{psnr}{31.16}{0.17}{3}
\resultdef{bird_B_dddm}{ssim}{0.898}{0.000}{3}
\resultdef{bird_B_dddm}{train_minutes}{19}{16}{3}
\resultdef{bird_B_mlp}{iter_ms_p50}{38}{24}{3}
\resultdef{bird_B_mlp}{iter_ms_p95}{57}{52}{3}
\resultdef{bird_B_mlp}{lpips}{0.081}{0.004}{3}
\resultdef{bird_B_mlp}{mask_lpips}{0.194}{0.003}{3}
\resultdef{bird_B_mlp}{mask_psnr}{21.83}{0.12}{3}
\resultdef{bird_B_mlp}{mask_ssim}{0.702}{0.006}{3}
\resultdef{bird_B_mlp}{mid_lpips}{0.090}{0.004}{3}
\resultdef{bird_B_mlp}{mid_mask_lpips}{0.217}{0.004}{3}
\resultdef{bird_B_mlp}{mid_mask_psnr}{20.87}{0.09}{3}
\resultdef{bird_B_mlp}{mid_mask_ssim}{0.688}{0.005}{3}
\resultdef{bird_B_mlp}{mid_psnr}{28.36}{0.28}{3}
\resultdef{bird_B_mlp}{mid_ssim}{0.890}{0.003}{3}
\resultdef{bird_B_mlp}{n_dynamic}{12809}{2409}{3}
\resultdef{bird_B_mlp}{n_static}{105689}{11384}{3}
\resultdef{bird_B_mlp}{psnr}{29.35}{0.27}{3}
\resultdef{bird_B_mlp}{ssim}{0.893}{0.002}{3}
\resultdef{bird_B_mlp}{train_minutes}{20}{14}{3}
\resultdef{bird_B_mlp-alldyn}{iter_ms_p50}{45}{10}{3}
\resultdef{bird_B_mlp-alldyn}{iter_ms_p95}{66}{37}{3}
\resultdef{bird_B_mlp-alldyn}{lpips}{0.076}{0.002}{3}
\resultdef{bird_B_mlp-alldyn}{mask_lpips}{0.186}{0.004}{3}
\resultdef{bird_B_mlp-alldyn}{mask_psnr}{22.33}{0.21}{3}
\resultdef{bird_B_mlp-alldyn}{mask_ssim}{0.712}{0.006}{3}
\resultdef{bird_B_mlp-alldyn}{mid_lpips}{0.084}{0.003}{3}
\resultdef{bird_B_mlp-alldyn}{mid_mask_lpips}{0.208}{0.005}{3}
\resultdef{bird_B_mlp-alldyn}{mid_mask_psnr}{21.38}{0.18}{3}
\resultdef{bird_B_mlp-alldyn}{mid_mask_ssim}{0.697}{0.006}{3}
\resultdef{bird_B_mlp-alldyn}{mid_psnr}{28.97}{0.31}{3}
\resultdef{bird_B_mlp-alldyn}{mid_ssim}{0.893}{0.002}{3}
\resultdef{bird_B_mlp-alldyn}{n_dynamic}{93567}{11113}{3}
\resultdef{bird_B_mlp-alldyn}{n_static}{1}{0}{3}
\resultdef{bird_B_mlp-alldyn}{psnr}{29.94}{0.26}{3}
\resultdef{bird_B_mlp-alldyn}{ssim}{0.896}{0.001}{3}
\resultdef{bird_B_mlp-alldyn}{train_minutes}{23}{7}{3}
\resultdef{bird_B_mlp-evanchor}{iter_ms_p50}{51}{4}{3}
\resultdef{bird_B_mlp-evanchor}{iter_ms_p95}{65}{3}{3}
\resultdef{bird_B_mlp-evanchor}{lpips}{0.079}{0.005}{3}
\resultdef{bird_B_mlp-evanchor}{mask_lpips}{0.195}{0.017}{3}
\resultdef{bird_B_mlp-evanchor}{mask_psnr}{25.13}{0.85}{3}
\resultdef{bird_B_mlp-evanchor}{mask_ssim}{0.757}{0.007}{3}
\resultdef{bird_B_mlp-evanchor}{mid_lpips}{0.082}{0.005}{3}
\resultdef{bird_B_mlp-evanchor}{mid_mask_lpips}{0.204}{0.016}{3}
\resultdef{bird_B_mlp-evanchor}{mid_mask_psnr}{24.69}{0.76}{3}
\resultdef{bird_B_mlp-evanchor}{mid_mask_ssim}{0.750}{0.006}{3}
\resultdef{bird_B_mlp-evanchor}{mid_psnr}{31.93}{0.52}{3}
\resultdef{bird_B_mlp-evanchor}{mid_ssim}{0.899}{0.001}{3}
\resultdef{bird_B_mlp-evanchor}{n_dynamic}{9142}{6060}{3}
\resultdef{bird_B_mlp-evanchor}{n_static}{126271}{13675}{3}
\resultdef{bird_B_mlp-evanchor}{psnr}{32.21}{0.56}{3}
\resultdef{bird_B_mlp-evanchor}{ssim}{0.900}{0.001}{3}
\resultdef{bird_B_mlp-evanchor}{train_minutes}{24}{1}{3}
\resultdef{bird_B_mlp-evanchor-cgrad}{iter_ms_p50}{56}{1}{3}
\resultdef{bird_B_mlp-evanchor-cgrad}{iter_ms_p95}{69}{2}{3}
\resultdef{bird_B_mlp-evanchor-cgrad}{lpips}{0.070}{0.002}{3}
\resultdef{bird_B_mlp-evanchor-cgrad}{mask_lpips}{0.171}{0.004}{3}
\resultdef{bird_B_mlp-evanchor-cgrad}{mask_psnr}{26.08}{0.16}{3}
\resultdef{bird_B_mlp-evanchor-cgrad}{mask_ssim}{0.767}{0.002}{3}
\resultdef{bird_B_mlp-evanchor-cgrad}{mid_lpips}{0.073}{0.002}{3}
\resultdef{bird_B_mlp-evanchor-cgrad}{mid_mask_lpips}{0.182}{0.004}{3}
\resultdef{bird_B_mlp-evanchor-cgrad}{mid_mask_psnr}{25.52}{0.14}{3}
\resultdef{bird_B_mlp-evanchor-cgrad}{mid_mask_ssim}{0.757}{0.002}{3}
\resultdef{bird_B_mlp-evanchor-cgrad}{mid_psnr}{32.77}{0.09}{3}
\resultdef{bird_B_mlp-evanchor-cgrad}{mid_ssim}{0.903}{0.000}{3}
\resultdef{bird_B_mlp-evanchor-cgrad}{n_dynamic}{14347}{1739}{3}
\resultdef{bird_B_mlp-evanchor-cgrad}{n_static}{109537}{8904}{3}
\resultdef{bird_B_mlp-evanchor-cgrad}{psnr}{33.11}{0.10}{3}
\resultdef{bird_B_mlp-evanchor-cgrad}{ssim}{0.904}{0.000}{3}
\resultdef{bird_B_mlp-evanchor-cgrad}{train_minutes}{26}{1}{3}
\resultdef{bird_B_mlp-evchain}{iter_ms_p50}{106}{6}{3}
\resultdef{bird_B_mlp-evchain}{iter_ms_p95}{124}{7}{3}
\resultdef{bird_B_mlp-evchain}{lpips}{0.068}{0.001}{3}
\resultdef{bird_B_mlp-evchain}{mask_lpips}{0.158}{0.003}{3}
\resultdef{bird_B_mlp-evchain}{mask_psnr}{26.05}{0.23}{3}
\resultdef{bird_B_mlp-evchain}{mask_ssim}{0.768}{0.003}{3}
\resultdef{bird_B_mlp-evchain}{mid_lpips}{0.071}{0.001}{3}
\resultdef{bird_B_mlp-evchain}{mid_mask_lpips}{0.167}{0.002}{3}
\resultdef{bird_B_mlp-evchain}{mid_mask_psnr}{25.43}{0.23}{3}
\resultdef{bird_B_mlp-evchain}{mid_mask_ssim}{0.756}{0.003}{3}
\resultdef{bird_B_mlp-evchain}{mid_psnr}{32.54}{0.17}{3}
\resultdef{bird_B_mlp-evchain}{mid_ssim}{0.901}{0.000}{3}
\resultdef{bird_B_mlp-evchain}{n_dynamic}{16891}{5130}{3}
\resultdef{bird_B_mlp-evchain}{n_static}{95384}{5054}{3}
\resultdef{bird_B_mlp-evchain}{psnr}{32.91}{0.19}{3}
\resultdef{bird_B_mlp-evchain}{ssim}{0.902}{0.001}{3}
\resultdef{bird_B_mlp-evchain}{train_minutes}{47}{2}{3}
\resultdef{bird_C_bases}{fid_chain}{0.87}{}{1}
\resultdef{bird_C_bases}{fid_r2}{-2.54}{}{1}
\resultdef{bird_C_bases}{fid_sign}{0.779}{}{1}
\resultdef{bird_C_bases}{fwl}{0.990}{0.007}{3}
\resultdef{bird_C_bases}{fwl_obj}{1.016}{0.021}{3}
\resultdef{bird_C_bases}{iter_ms_p50}{30}{16}{3}
\resultdef{bird_C_bases}{iter_ms_p95}{47}{42}{3}
\resultdef{bird_C_bases}{lpips}{0.093}{0.006}{3}
\resultdef{bird_C_bases}{mask_lpips}{0.201}{0.007}{3}
\resultdef{bird_C_bases}{mask_psnr}{21.10}{0.21}{3}
\resultdef{bird_C_bases}{mask_ssim}{0.673}{0.003}{3}
\resultdef{bird_C_bases}{mid_lpips}{0.117}{0.008}{3}
\resultdef{bird_C_bases}{mid_mask_lpips}{0.250}{0.005}{3}
\resultdef{bird_C_bases}{mid_mask_psnr}{19.66}{0.10}{3}
\resultdef{bird_C_bases}{mid_mask_ssim}{0.654}{0.003}{3}
\resultdef{bird_C_bases}{mid_psnr}{25.95}{0.55}{3}
\resultdef{bird_C_bases}{mid_ssim}{0.871}{0.004}{3}
\resultdef{bird_C_bases}{n_dynamic}{44617}{11719}{3}
\resultdef{bird_C_bases}{n_static}{79366}{12563}{3}
\resultdef{bird_C_bases}{psnr}{27.60}{0.56}{3}
\resultdef{bird_C_bases}{ssim}{0.880}{0.003}{3}
\resultdef{bird_C_bases}{tides_auc_g2s}{0.570}{0.004}{3}
\resultdef{bird_C_bases}{tides_auc_s2g}{0.677}{0.023}{3}
\resultdef{bird_C_bases}{tides_f1}{0.523}{0.025}{3}
\resultdef{bird_C_bases}{tides_f1_off}{0.514}{0.026}{3}
\resultdef{bird_C_bases}{tides_f1_on}{0.532}{0.024}{3}
\resultdef{bird_C_bases}{tides_lnn}{0.475}{0.019}{3}
\resultdef{bird_C_bases}{tides_ratio}{1.19}{0.20}{3}
\resultdef{bird_C_bases}{train_minutes}{15}{9}{3}
\resultdef{bird_C_bases-evL1}{iter_ms_p50}{84}{2}{3}
\resultdef{bird_C_bases-evL1}{iter_ms_p95}{99}{3}{3}
\resultdef{bird_C_bases-evL1}{lpips}{0.063}{0.001}{3}
\resultdef{bird_C_bases-evL1}{mask_lpips}{0.132}{0.003}{3}
\resultdef{bird_C_bases-evL1}{mask_psnr}{26.19}{0.07}{3}
\resultdef{bird_C_bases-evL1}{mask_ssim}{0.751}{0.001}{3}
\resultdef{bird_C_bases-evL1}{mid_lpips}{0.071}{0.001}{3}
\resultdef{bird_C_bases-evL1}{mid_mask_lpips}{0.156}{0.003}{3}
\resultdef{bird_C_bases-evL1}{mid_mask_psnr}{24.92}{0.05}{3}
\resultdef{bird_C_bases-evL1}{mid_mask_ssim}{0.731}{0.000}{3}
\resultdef{bird_C_bases-evL1}{mid_psnr}{31.59}{0.02}{3}
\resultdef{bird_C_bases-evL1}{mid_ssim}{0.892}{0.000}{3}
\resultdef{bird_C_bases-evL1}{n_dynamic}{38950}{6123}{3}
\resultdef{bird_C_bases-evL1}{n_static}{70582}{6074}{3}
\resultdef{bird_C_bases-evL1}{psnr}{32.52}{0.03}{3}
\resultdef{bird_C_bases-evL1}{ssim}{0.896}{0.000}{3}
\resultdef{bird_C_bases-evL1}{train_minutes}{37}{1}{3}
\resultdef{bird_C_bases-evL1-badcal+uncal}{iter_ms_p50}{89}{2}{3}
\resultdef{bird_C_bases-evL1-badcal+uncal}{iter_ms_p95}{107}{3}{3}
\resultdef{bird_C_bases-evL1-badcal+uncal}{lpips}{0.067}{0.002}{3}
\resultdef{bird_C_bases-evL1-badcal+uncal}{mask_lpips}{0.136}{0.004}{3}
\resultdef{bird_C_bases-evL1-badcal+uncal}{mask_psnr}{25.81}{0.12}{3}
\resultdef{bird_C_bases-evL1-badcal+uncal}{mask_ssim}{0.742}{0.002}{3}
\resultdef{bird_C_bases-evL1-badcal+uncal}{mid_lpips}{0.075}{0.002}{3}
\resultdef{bird_C_bases-evL1-badcal+uncal}{mid_mask_lpips}{0.158}{0.003}{3}
\resultdef{bird_C_bases-evL1-badcal+uncal}{mid_mask_psnr}{24.62}{0.10}{3}
\resultdef{bird_C_bases-evL1-badcal+uncal}{mid_mask_ssim}{0.722}{0.000}{3}
\resultdef{bird_C_bases-evL1-badcal+uncal}{mid_psnr}{31.28}{0.07}{3}
\resultdef{bird_C_bases-evL1-badcal+uncal}{mid_ssim}{0.889}{0.000}{3}
\resultdef{bird_C_bases-evL1-badcal+uncal}{n_dynamic}{41885}{6927}{3}
\resultdef{bird_C_bases-evL1-badcal+uncal}{n_static}{81092}{13710}{3}
\resultdef{bird_C_bases-evL1-badcal+uncal}{psnr}{32.14}{0.07}{3}
\resultdef{bird_C_bases-evL1-badcal+uncal}{ssim}{0.893}{0.000}{3}
\resultdef{bird_C_bases-evL1-badcal+uncal}{train_minutes}{40}{1}{3}
\resultdef{bird_C_bases-evL1-badcal-sensG+uncal}{iter_ms_p50}{139}{1}{3}
\resultdef{bird_C_bases-evL1-badcal-sensG+uncal}{iter_ms_p95}{158}{1}{3}
\resultdef{bird_C_bases-evL1-badcal-sensG+uncal}{lpips}{0.064}{0.001}{3}
\resultdef{bird_C_bases-evL1-badcal-sensG+uncal}{mask_lpips}{0.130}{0.001}{3}
\resultdef{bird_C_bases-evL1-badcal-sensG+uncal}{mask_psnr}{26.16}{0.10}{3}
\resultdef{bird_C_bases-evL1-badcal-sensG+uncal}{mask_ssim}{0.744}{0.001}{3}
\resultdef{bird_C_bases-evL1-badcal-sensG+uncal}{mid_lpips}{0.073}{0.001}{3}
\resultdef{bird_C_bases-evL1-badcal-sensG+uncal}{mid_mask_lpips}{0.154}{0.001}{3}
\resultdef{bird_C_bases-evL1-badcal-sensG+uncal}{mid_mask_psnr}{24.97}{0.08}{3}
\resultdef{bird_C_bases-evL1-badcal-sensG+uncal}{mid_mask_ssim}{0.725}{0.001}{3}
\resultdef{bird_C_bases-evL1-badcal-sensG+uncal}{mid_psnr}{31.61}{0.07}{3}
\resultdef{bird_C_bases-evL1-badcal-sensG+uncal}{mid_ssim}{0.891}{0.000}{3}
\resultdef{bird_C_bases-evL1-badcal-sensG+uncal}{n_dynamic}{45866}{9002}{3}
\resultdef{bird_C_bases-evL1-badcal-sensG+uncal}{n_static}{76118}{10011}{3}
\resultdef{bird_C_bases-evL1-badcal-sensG+uncal}{psnr}{32.51}{0.06}{3}
\resultdef{bird_C_bases-evL1-badcal-sensG+uncal}{sensor_c_neg}{0.167}{0.000}{3}
\resultdef{bird_C_bases-evL1-badcal-sensG+uncal}{sensor_c_pos}{0.165}{0.000}{3}
\resultdef{bird_C_bases-evL1-badcal-sensG+uncal}{sensor_dt_ms}{-0.68}{0.01}{3}
\resultdef{bird_C_bases-evL1-badcal-sensG+uncal}{sensor_dx_px}{-0.48}{0.01}{3}
\resultdef{bird_C_bases-evL1-badcal-sensG+uncal}{sensor_dy_px}{-0.26}{0.00}{3}
\resultdef{bird_C_bases-evL1-badcal-sensG+uncal}{ssim}{0.895}{0.000}{3}
\resultdef{bird_C_bases-evL1-badcal-sensG+uncal}{train_minutes}{61}{0}{3}
\resultdef{bird_C_bases-evL1-cgrad}{iter_ms_p50}{92}{1}{3}
\resultdef{bird_C_bases-evL1-cgrad}{iter_ms_p95}{108}{2}{3}
\resultdef{bird_C_bases-evL1-cgrad}{lpips}{0.061}{0.002}{3}
\resultdef{bird_C_bases-evL1-cgrad}{mask_lpips}{0.130}{0.004}{3}
\resultdef{bird_C_bases-evL1-cgrad}{mask_psnr}{26.36}{0.10}{3}
\resultdef{bird_C_bases-evL1-cgrad}{mask_ssim}{0.752}{0.001}{3}
\resultdef{bird_C_bases-evL1-cgrad}{mid_lpips}{0.069}{0.001}{3}
\resultdef{bird_C_bases-evL1-cgrad}{mid_mask_lpips}{0.153}{0.003}{3}
\resultdef{bird_C_bases-evL1-cgrad}{mid_mask_psnr}{25.17}{0.14}{3}
\resultdef{bird_C_bases-evL1-cgrad}{mid_mask_ssim}{0.734}{0.002}{3}
\resultdef{bird_C_bases-evL1-cgrad}{mid_psnr}{31.87}{0.03}{3}
\resultdef{bird_C_bases-evL1-cgrad}{mid_ssim}{0.894}{0.000}{3}
\resultdef{bird_C_bases-evL1-cgrad}{n_dynamic}{38106}{2433}{3}
\resultdef{bird_C_bases-evL1-cgrad}{n_static}{75618}{2029}{3}
\resultdef{bird_C_bases-evL1-cgrad}{psnr}{32.78}{0.05}{3}
\resultdef{bird_C_bases-evL1-cgrad}{ssim}{0.897}{0.000}{3}
\resultdef{bird_C_bases-evL1-cgrad}{train_minutes}{41}{1}{3}
\resultdef{bird_C_bases-evL1-cgrad-bidir}{iter_ms_p50}{94}{2}{3}
\resultdef{bird_C_bases-evL1-cgrad-bidir}{iter_ms_p95}{109}{1}{3}
\resultdef{bird_C_bases-evL1-cgrad-bidir}{lpips}{0.060}{0.001}{3}
\resultdef{bird_C_bases-evL1-cgrad-bidir}{mask_lpips}{0.128}{0.000}{3}
\resultdef{bird_C_bases-evL1-cgrad-bidir}{mask_psnr}{26.56}{0.05}{3}
\resultdef{bird_C_bases-evL1-cgrad-bidir}{mask_ssim}{0.753}{0.001}{3}
\resultdef{bird_C_bases-evL1-cgrad-bidir}{mid_lpips}{0.068}{0.000}{3}
\resultdef{bird_C_bases-evL1-cgrad-bidir}{mid_mask_lpips}{0.151}{0.000}{3}
\resultdef{bird_C_bases-evL1-cgrad-bidir}{mid_mask_psnr}{25.42}{0.11}{3}
\resultdef{bird_C_bases-evL1-cgrad-bidir}{mid_mask_ssim}{0.735}{0.002}{3}
\resultdef{bird_C_bases-evL1-cgrad-bidir}{mid_psnr}{32.04}{0.10}{3}
\resultdef{bird_C_bases-evL1-cgrad-bidir}{mid_ssim}{0.894}{0.000}{3}
\resultdef{bird_C_bases-evL1-cgrad-bidir}{n_dynamic}{38212}{3752}{3}
\resultdef{bird_C_bases-evL1-cgrad-bidir}{n_static}{66070}{4904}{3}
\resultdef{bird_C_bases-evL1-cgrad-bidir}{psnr}{32.90}{0.05}{3}
\resultdef{bird_C_bases-evL1-cgrad-bidir}{ssim}{0.897}{0.000}{3}
\resultdef{bird_C_bases-evL1-cgrad-bidir}{train_minutes}{42}{1}{3}
\resultdef{bird_C_bases-evL1-cgrad-bidir-drop10}{iter_ms_p50}{94}{1}{3}
\resultdef{bird_C_bases-evL1-cgrad-bidir-drop10}{iter_ms_p95}{110}{0}{3}
\resultdef{bird_C_bases-evL1-cgrad-bidir-drop10}{lpips}{0.069}{0.000}{3}
\resultdef{bird_C_bases-evL1-cgrad-bidir-drop10}{mask_lpips}{0.149}{0.001}{3}
\resultdef{bird_C_bases-evL1-cgrad-bidir-drop10}{mask_psnr}{25.36}{0.03}{3}
\resultdef{bird_C_bases-evL1-cgrad-bidir-drop10}{mask_ssim}{0.740}{0.000}{3}
\resultdef{bird_C_bases-evL1-cgrad-bidir-drop10}{mid_lpips}{0.079}{0.001}{3}
\resultdef{bird_C_bases-evL1-cgrad-bidir-drop10}{mid_mask_lpips}{0.176}{0.001}{3}
\resultdef{bird_C_bases-evL1-cgrad-bidir-drop10}{mid_mask_psnr}{24.04}{0.05}{3}
\resultdef{bird_C_bases-evL1-cgrad-bidir-drop10}{mid_mask_ssim}{0.722}{0.000}{3}
\resultdef{bird_C_bases-evL1-cgrad-bidir-drop10}{mid_psnr}{30.91}{0.07}{3}
\resultdef{bird_C_bases-evL1-cgrad-bidir-drop10}{mid_ssim}{0.890}{0.000}{3}
\resultdef{bird_C_bases-evL1-cgrad-bidir-drop10}{n_dynamic}{36805}{11554}{3}
\resultdef{bird_C_bases-evL1-cgrad-bidir-drop10}{n_static}{75352}{11050}{3}
\resultdef{bird_C_bases-evL1-cgrad-bidir-drop10}{psnr}{31.90}{0.07}{3}
\resultdef{bird_C_bases-evL1-cgrad-bidir-drop10}{ssim}{0.895}{0.000}{3}
\resultdef{bird_C_bases-evL1-cgrad-bidir-drop10}{train_minutes}{42}{0}{3}
\resultdef{bird_C_bases-evL1-cgrad-bidirk02-drop10}{iter_ms_p50}{95}{1}{3}
\resultdef{bird_C_bases-evL1-cgrad-bidirk02-drop10}{iter_ms_p95}{109}{1}{3}
\resultdef{bird_C_bases-evL1-cgrad-bidirk02-drop10}{lpips}{0.068}{0.001}{3}
\resultdef{bird_C_bases-evL1-cgrad-bidirk02-drop10}{mask_lpips}{0.147}{0.002}{3}
\resultdef{bird_C_bases-evL1-cgrad-bidirk02-drop10}{mask_psnr}{25.38}{0.12}{3}
\resultdef{bird_C_bases-evL1-cgrad-bidirk02-drop10}{mask_ssim}{0.741}{0.003}{3}
\resultdef{bird_C_bases-evL1-cgrad-bidirk02-drop10}{mid_lpips}{0.076}{0.002}{3}
\resultdef{bird_C_bases-evL1-cgrad-bidirk02-drop10}{mid_mask_lpips}{0.172}{0.003}{3}
\resultdef{bird_C_bases-evL1-cgrad-bidirk02-drop10}{mid_mask_psnr}{24.08}{0.13}{3}
\resultdef{bird_C_bases-evL1-cgrad-bidirk02-drop10}{mid_mask_ssim}{0.723}{0.004}{3}
\resultdef{bird_C_bases-evL1-cgrad-bidirk02-drop10}{mid_psnr}{30.99}{0.20}{3}
\resultdef{bird_C_bases-evL1-cgrad-bidirk02-drop10}{mid_ssim}{0.891}{0.001}{3}
\resultdef{bird_C_bases-evL1-cgrad-bidirk02-drop10}{n_dynamic}{38941}{8228}{3}
\resultdef{bird_C_bases-evL1-cgrad-bidirk02-drop10}{n_static}{73478}{12578}{3}
\resultdef{bird_C_bases-evL1-cgrad-bidirk02-drop10}{psnr}{31.97}{0.19}{3}
\resultdef{bird_C_bases-evL1-cgrad-bidirk02-drop10}{ssim}{0.895}{0.001}{3}
\resultdef{bird_C_bases-evL1-cgrad-bidirk02-drop10}{train_minutes}{42}{0}{3}
\resultdef{bird_C_bases-evL1-cgrad-drop10}{iter_ms_p50}{93}{1}{3}
\resultdef{bird_C_bases-evL1-cgrad-drop10}{iter_ms_p95}{109}{2}{3}
\resultdef{bird_C_bases-evL1-cgrad-drop10}{lpips}{0.070}{0.002}{3}
\resultdef{bird_C_bases-evL1-cgrad-drop10}{mask_lpips}{0.156}{0.003}{3}
\resultdef{bird_C_bases-evL1-cgrad-drop10}{mask_psnr}{25.15}{0.04}{3}
\resultdef{bird_C_bases-evL1-cgrad-drop10}{mask_ssim}{0.739}{0.001}{3}
\resultdef{bird_C_bases-evL1-cgrad-drop10}{mid_lpips}{0.079}{0.002}{3}
\resultdef{bird_C_bases-evL1-cgrad-drop10}{mid_mask_lpips}{0.180}{0.003}{3}
\resultdef{bird_C_bases-evL1-cgrad-drop10}{mid_mask_psnr}{23.95}{0.03}{3}
\resultdef{bird_C_bases-evL1-cgrad-drop10}{mid_mask_ssim}{0.722}{0.000}{3}
\resultdef{bird_C_bases-evL1-cgrad-drop10}{mid_psnr}{30.81}{0.03}{3}
\resultdef{bird_C_bases-evL1-cgrad-drop10}{mid_ssim}{0.890}{0.001}{3}
\resultdef{bird_C_bases-evL1-cgrad-drop10}{n_dynamic}{48303}{10040}{3}
\resultdef{bird_C_bases-evL1-cgrad-drop10}{n_static}{83003}{10486}{3}
\resultdef{bird_C_bases-evL1-cgrad-drop10}{psnr}{31.77}{0.02}{3}
\resultdef{bird_C_bases-evL1-cgrad-drop10}{ssim}{0.894}{0.001}{3}
\resultdef{bird_C_bases-evL1-cgrad-drop10}{train_minutes}{41}{0}{3}
\resultdef{bird_C_bases-evL1-cgrad-drop10mid}{iter_ms_p50}{105}{14}{3}
\resultdef{bird_C_bases-evL1-cgrad-drop10mid}{iter_ms_p95}{130}{21}{3}
\resultdef{bird_C_bases-evL1-cgrad-drop10mid}{lpips}{0.062}{0.001}{3}
\resultdef{bird_C_bases-evL1-cgrad-drop10mid}{mask_lpips}{0.131}{0.002}{3}
\resultdef{bird_C_bases-evL1-cgrad-drop10mid}{mask_psnr}{26.35}{0.13}{3}
\resultdef{bird_C_bases-evL1-cgrad-drop10mid}{mask_ssim}{0.752}{0.001}{3}
\resultdef{bird_C_bases-evL1-cgrad-drop10mid}{mid_lpips}{0.070}{0.000}{3}
\resultdef{bird_C_bases-evL1-cgrad-drop10mid}{mid_mask_lpips}{0.156}{0.001}{3}
\resultdef{bird_C_bases-evL1-cgrad-drop10mid}{mid_mask_psnr}{25.28}{0.01}{3}
\resultdef{bird_C_bases-evL1-cgrad-drop10mid}{mid_mask_ssim}{0.734}{0.001}{3}
\resultdef{bird_C_bases-evL1-cgrad-drop10mid}{mid_psnr}{31.89}{0.00}{3}
\resultdef{bird_C_bases-evL1-cgrad-drop10mid}{mid_ssim}{0.893}{0.000}{3}
\resultdef{bird_C_bases-evL1-cgrad-drop10mid}{n_dynamic}{38415}{5447}{3}
\resultdef{bird_C_bases-evL1-cgrad-drop10mid}{n_static}{65174}{7662}{3}
\resultdef{bird_C_bases-evL1-cgrad-drop10mid}{psnr}{32.75}{0.08}{3}
\resultdef{bird_C_bases-evL1-cgrad-drop10mid}{ssim}{0.897}{0.000}{3}
\resultdef{bird_C_bases-evL1-cgrad-drop10mid}{train_minutes}{47}{6}{3}
\resultdef{bird_C_bases-evL1-cgrad-drop25mid}{iter_ms_p50}{218}{185}{3}
\resultdef{bird_C_bases-evL1-cgrad-drop25mid}{iter_ms_p95}{375}{336}{3}
\resultdef{bird_C_bases-evL1-cgrad-drop25mid}{lpips}{0.066}{0.001}{3}
\resultdef{bird_C_bases-evL1-cgrad-drop25mid}{mask_lpips}{0.142}{0.004}{3}
\resultdef{bird_C_bases-evL1-cgrad-drop25mid}{mask_psnr}{25.91}{0.08}{3}
\resultdef{bird_C_bases-evL1-cgrad-drop25mid}{mask_ssim}{0.747}{0.001}{3}
\resultdef{bird_C_bases-evL1-cgrad-drop25mid}{mid_lpips}{0.076}{0.002}{3}
\resultdef{bird_C_bases-evL1-cgrad-drop25mid}{mid_mask_lpips}{0.172}{0.002}{3}
\resultdef{bird_C_bases-evL1-cgrad-drop25mid}{mid_mask_psnr}{24.77}{0.01}{3}
\resultdef{bird_C_bases-evL1-cgrad-drop25mid}{mid_mask_ssim}{0.726}{0.001}{3}
\resultdef{bird_C_bases-evL1-cgrad-drop25mid}{mid_psnr}{31.45}{0.06}{3}
\resultdef{bird_C_bases-evL1-cgrad-drop25mid}{mid_ssim}{0.892}{0.001}{3}
\resultdef{bird_C_bases-evL1-cgrad-drop25mid}{n_dynamic}{38555}{4481}{3}
\resultdef{bird_C_bases-evL1-cgrad-drop25mid}{n_static}{69609}{5373}{3}
\resultdef{bird_C_bases-evL1-cgrad-drop25mid}{psnr}{32.40}{0.06}{3}
\resultdef{bird_C_bases-evL1-cgrad-drop25mid}{ssim}{0.896}{0.001}{3}
\resultdef{bird_C_bases-evL1-cgrad-drop25mid}{train_minutes}{102}{80}{3}
\resultdef{bird_C_bases-evL1-cgrad-drop50mid}{iter_ms_p50}{94}{2}{3}
\resultdef{bird_C_bases-evL1-cgrad-drop50mid}{iter_ms_p95}{113}{10}{3}
\resultdef{bird_C_bases-evL1-cgrad-drop50mid}{lpips}{0.069}{0.000}{3}
\resultdef{bird_C_bases-evL1-cgrad-drop50mid}{mask_lpips}{0.149}{0.002}{3}
\resultdef{bird_C_bases-evL1-cgrad-drop50mid}{mask_psnr}{25.25}{0.07}{3}
\resultdef{bird_C_bases-evL1-cgrad-drop50mid}{mask_ssim}{0.738}{0.002}{3}
\resultdef{bird_C_bases-evL1-cgrad-drop50mid}{mid_lpips}{0.081}{0.000}{3}
\resultdef{bird_C_bases-evL1-cgrad-drop50mid}{mid_mask_lpips}{0.185}{0.001}{3}
\resultdef{bird_C_bases-evL1-cgrad-drop50mid}{mid_mask_psnr}{23.79}{0.02}{3}
\resultdef{bird_C_bases-evL1-cgrad-drop50mid}{mid_mask_ssim}{0.708}{0.001}{3}
\resultdef{bird_C_bases-evL1-cgrad-drop50mid}{mid_psnr}{30.58}{0.04}{3}
\resultdef{bird_C_bases-evL1-cgrad-drop50mid}{mid_ssim}{0.888}{0.001}{3}
\resultdef{bird_C_bases-evL1-cgrad-drop50mid}{n_dynamic}{40315}{11306}{3}
\resultdef{bird_C_bases-evL1-cgrad-drop50mid}{n_static}{75459}{5975}{3}
\resultdef{bird_C_bases-evL1-cgrad-drop50mid}{psnr}{31.86}{0.02}{3}
\resultdef{bird_C_bases-evL1-cgrad-drop50mid}{ssim}{0.894}{0.001}{3}
\resultdef{bird_C_bases-evL1-cgrad-drop50mid}{train_minutes}{41}{1}{3}
\resultdef{bird_C_bases-evL1-clockEDI+uncal}{iter_ms_p50}{93}{1}{3}
\resultdef{bird_C_bases-evL1-clockEDI+uncal}{iter_ms_p95}{110}{1}{3}
\resultdef{bird_C_bases-evL1-clockEDI+uncal}{lpips}{0.065}{0.000}{3}
\resultdef{bird_C_bases-evL1-clockEDI+uncal}{mask_lpips}{0.136}{0.001}{3}
\resultdef{bird_C_bases-evL1-clockEDI+uncal}{mask_psnr}{26.06}{0.08}{3}
\resultdef{bird_C_bases-evL1-clockEDI+uncal}{mask_ssim}{0.748}{0.002}{3}
\resultdef{bird_C_bases-evL1-clockEDI+uncal}{mid_lpips}{0.073}{0.001}{3}
\resultdef{bird_C_bases-evL1-clockEDI+uncal}{mid_mask_lpips}{0.161}{0.002}{3}
\resultdef{bird_C_bases-evL1-clockEDI+uncal}{mid_mask_psnr}{24.78}{0.07}{3}
\resultdef{bird_C_bases-evL1-clockEDI+uncal}{mid_mask_ssim}{0.729}{0.001}{3}
\resultdef{bird_C_bases-evL1-clockEDI+uncal}{mid_psnr}{31.40}{0.01}{3}
\resultdef{bird_C_bases-evL1-clockEDI+uncal}{mid_ssim}{0.891}{0.000}{3}
\resultdef{bird_C_bases-evL1-clockEDI+uncal}{n_dynamic}{40158}{11086}{3}
\resultdef{bird_C_bases-evL1-clockEDI+uncal}{n_static}{76004}{7165}{3}
\resultdef{bird_C_bases-evL1-clockEDI+uncal}{psnr}{32.37}{0.06}{3}
\resultdef{bird_C_bases-evL1-clockEDI+uncal}{ssim}{0.895}{0.000}{3}
\resultdef{bird_C_bases-evL1-clockEDI+uncal}{train_minutes}{42}{0}{3}
\resultdef{bird_C_bases-evL1-drop10}{fid_chain}{0.59}{}{1}
\resultdef{bird_C_bases-evL1-drop10}{fid_r2}{0.26}{}{1}
\resultdef{bird_C_bases-evL1-drop10}{fid_sign}{0.939}{}{1}
\resultdef{bird_C_bases-evL1-drop10}{fwl}{1.030}{0.003}{3}
\resultdef{bird_C_bases-evL1-drop10}{fwl_obj}{1.061}{0.016}{3}
\resultdef{bird_C_bases-evL1-drop10}{iter_ms_p50}{85}{2}{3}
\resultdef{bird_C_bases-evL1-drop10}{iter_ms_p95}{100}{2}{3}
\resultdef{bird_C_bases-evL1-drop10}{lpips}{0.073}{0.001}{3}
\resultdef{bird_C_bases-evL1-drop10}{mask_lpips}{0.158}{0.003}{3}
\resultdef{bird_C_bases-evL1-drop10}{mask_psnr}{25.03}{0.07}{3}
\resultdef{bird_C_bases-evL1-drop10}{mask_ssim}{0.737}{0.001}{3}
\resultdef{bird_C_bases-evL1-drop10}{mid_lpips}{0.082}{0.001}{3}
\resultdef{bird_C_bases-evL1-drop10}{mid_mask_lpips}{0.184}{0.002}{3}
\resultdef{bird_C_bases-evL1-drop10}{mid_mask_psnr}{23.70}{0.02}{3}
\resultdef{bird_C_bases-evL1-drop10}{mid_mask_ssim}{0.718}{0.001}{3}
\resultdef{bird_C_bases-evL1-drop10}{mid_psnr}{30.39}{0.11}{3}
\resultdef{bird_C_bases-evL1-drop10}{mid_ssim}{0.888}{0.001}{3}
\resultdef{bird_C_bases-evL1-drop10}{n_dynamic}{38734}{6468}{3}
\resultdef{bird_C_bases-evL1-drop10}{n_static}{78419}{16576}{3}
\resultdef{bird_C_bases-evL1-drop10}{psnr}{31.40}{0.16}{3}
\resultdef{bird_C_bases-evL1-drop10}{ssim}{0.892}{0.001}{3}
\resultdef{bird_C_bases-evL1-drop10}{tides_auc_g2s}{0.587}{0.007}{3}
\resultdef{bird_C_bases-evL1-drop10}{tides_auc_s2g}{0.921}{0.006}{3}
\resultdef{bird_C_bases-evL1-drop10}{tides_f1}{0.636}{0.008}{3}
\resultdef{bird_C_bases-evL1-drop10}{tides_f1_off}{0.615}{0.008}{3}
\resultdef{bird_C_bases-evL1-drop10}{tides_f1_on}{0.656}{0.008}{3}
\resultdef{bird_C_bases-evL1-drop10}{tides_lnn}{0.329}{0.007}{3}
\resultdef{bird_C_bases-evL1-drop10}{tides_ratio}{0.48}{0.02}{3}
\resultdef{bird_C_bases-evL1-drop10}{train_minutes}{38}{1}{3}
\resultdef{bird_C_bases-evL1-drop10-rtrack}{iter_ms_p50}{73}{14}{3}
\resultdef{bird_C_bases-evL1-drop10-rtrack}{iter_ms_p95}{90}{16}{3}
\resultdef{bird_C_bases-evL1-drop10-rtrack}{lpips}{0.073}{0.001}{3}
\resultdef{bird_C_bases-evL1-drop10-rtrack}{mask_lpips}{0.158}{0.002}{3}
\resultdef{bird_C_bases-evL1-drop10-rtrack}{mask_psnr}{24.98}{0.08}{3}
\resultdef{bird_C_bases-evL1-drop10-rtrack}{mask_ssim}{0.737}{0.001}{3}
\resultdef{bird_C_bases-evL1-drop10-rtrack}{mid_lpips}{0.082}{0.001}{3}
\resultdef{bird_C_bases-evL1-drop10-rtrack}{mid_mask_lpips}{0.186}{0.002}{3}
\resultdef{bird_C_bases-evL1-drop10-rtrack}{mid_mask_psnr}{23.65}{0.05}{3}
\resultdef{bird_C_bases-evL1-drop10-rtrack}{mid_mask_ssim}{0.717}{0.002}{3}
\resultdef{bird_C_bases-evL1-drop10-rtrack}{mid_psnr}{30.39}{0.03}{3}
\resultdef{bird_C_bases-evL1-drop10-rtrack}{mid_ssim}{0.888}{0.001}{3}
\resultdef{bird_C_bases-evL1-drop10-rtrack}{n_dynamic}{31474}{2594}{3}
\resultdef{bird_C_bases-evL1-drop10-rtrack}{n_static}{88548}{7222}{3}
\resultdef{bird_C_bases-evL1-drop10-rtrack}{psnr}{31.41}{0.04}{3}
\resultdef{bird_C_bases-evL1-drop10-rtrack}{ssim}{0.892}{0.001}{3}
\resultdef{bird_C_bases-evL1-drop10-rtrack}{tides_auc_g2s}{0.586}{0.006}{3}
\resultdef{bird_C_bases-evL1-drop10-rtrack}{tides_auc_s2g}{0.920}{0.003}{3}
\resultdef{bird_C_bases-evL1-drop10-rtrack}{tides_f1}{0.634}{0.006}{3}
\resultdef{bird_C_bases-evL1-drop10-rtrack}{tides_f1_off}{0.612}{0.005}{3}
\resultdef{bird_C_bases-evL1-drop10-rtrack}{tides_f1_on}{0.655}{0.007}{3}
\resultdef{bird_C_bases-evL1-drop10-rtrack}{tides_lnn}{0.329}{0.003}{3}
\resultdef{bird_C_bases-evL1-drop10-rtrack}{tides_ratio}{0.48}{0.02}{3}
\resultdef{bird_C_bases-evL1-drop10-rtrack}{train_minutes}{35}{7}{3}
\resultdef{bird_C_bases-evL1-drop10-rtrack-v0}{iter_ms_p50}{73}{15}{3}
\resultdef{bird_C_bases-evL1-drop10-rtrack-v0}{iter_ms_p95}{89}{18}{3}
\resultdef{bird_C_bases-evL1-drop10-rtrack-v0}{lpips}{0.072}{0.001}{3}
\resultdef{bird_C_bases-evL1-drop10-rtrack-v0}{mask_lpips}{0.155}{0.002}{3}
\resultdef{bird_C_bases-evL1-drop10-rtrack-v0}{mask_psnr}{25.05}{0.11}{3}
\resultdef{bird_C_bases-evL1-drop10-rtrack-v0}{mask_ssim}{0.738}{0.001}{3}
\resultdef{bird_C_bases-evL1-drop10-rtrack-v0}{mid_lpips}{0.082}{0.001}{3}
\resultdef{bird_C_bases-evL1-drop10-rtrack-v0}{mid_mask_lpips}{0.182}{0.002}{3}
\resultdef{bird_C_bases-evL1-drop10-rtrack-v0}{mid_mask_psnr}{23.75}{0.07}{3}
\resultdef{bird_C_bases-evL1-drop10-rtrack-v0}{mid_mask_ssim}{0.720}{0.001}{3}
\resultdef{bird_C_bases-evL1-drop10-rtrack-v0}{mid_psnr}{30.50}{0.08}{3}
\resultdef{bird_C_bases-evL1-drop10-rtrack-v0}{mid_ssim}{0.888}{0.000}{3}
\resultdef{bird_C_bases-evL1-drop10-rtrack-v0}{n_dynamic}{40214}{10859}{3}
\resultdef{bird_C_bases-evL1-drop10-rtrack-v0}{n_static}{77270}{9425}{3}
\resultdef{bird_C_bases-evL1-drop10-rtrack-v0}{psnr}{31.48}{0.11}{3}
\resultdef{bird_C_bases-evL1-drop10-rtrack-v0}{ssim}{0.892}{0.000}{3}
\resultdef{bird_C_bases-evL1-drop10-rtrack-v0}{tides_auc_g2s}{0.586}{0.005}{3}
\resultdef{bird_C_bases-evL1-drop10-rtrack-v0}{tides_auc_s2g}{0.919}{0.006}{3}
\resultdef{bird_C_bases-evL1-drop10-rtrack-v0}{tides_f1}{0.635}{0.007}{3}
\resultdef{bird_C_bases-evL1-drop10-rtrack-v0}{tides_f1_off}{0.615}{0.007}{3}
\resultdef{bird_C_bases-evL1-drop10-rtrack-v0}{tides_f1_on}{0.656}{0.007}{3}
\resultdef{bird_C_bases-evL1-drop10-rtrack-v0}{tides_lnn}{0.330}{0.006}{3}
\resultdef{bird_C_bases-evL1-drop10-rtrack-v0}{tides_ratio}{0.48}{0.01}{3}
\resultdef{bird_C_bases-evL1-drop10-rtrack-v0}{train_minutes}{35}{7}{3}
\resultdef{bird_C_bases-evL1-sensAll}{iter_ms_p50}{182}{1}{3}
\resultdef{bird_C_bases-evL1-sensAll}{iter_ms_p95}{203}{1}{3}
\resultdef{bird_C_bases-evL1-sensAll}{lpips}{0.062}{0.001}{3}
\resultdef{bird_C_bases-evL1-sensAll}{mask_lpips}{0.130}{0.001}{3}
\resultdef{bird_C_bases-evL1-sensAll}{mask_psnr}{26.10}{0.08}{3}
\resultdef{bird_C_bases-evL1-sensAll}{mask_ssim}{0.743}{0.001}{3}
\resultdef{bird_C_bases-evL1-sensAll}{mid_lpips}{0.071}{0.000}{3}
\resultdef{bird_C_bases-evL1-sensAll}{mid_mask_lpips}{0.155}{0.001}{3}
\resultdef{bird_C_bases-evL1-sensAll}{mid_mask_psnr}{24.82}{0.08}{3}
\resultdef{bird_C_bases-evL1-sensAll}{mid_mask_ssim}{0.722}{0.001}{3}
\resultdef{bird_C_bases-evL1-sensAll}{mid_psnr}{31.66}{0.10}{3}
\resultdef{bird_C_bases-evL1-sensAll}{mid_ssim}{0.891}{0.001}{3}
\resultdef{bird_C_bases-evL1-sensAll}{n_dynamic}{42977}{2978}{3}
\resultdef{bird_C_bases-evL1-sensAll}{n_static}{70317}{4588}{3}
\resultdef{bird_C_bases-evL1-sensAll}{psnr}{32.62}{0.09}{3}
\resultdef{bird_C_bases-evL1-sensAll}{sensor_c_neg}{0.125}{0.001}{3}
\resultdef{bird_C_bases-evL1-sensAll}{sensor_c_pos}{0.125}{0.000}{3}
\resultdef{bird_C_bases-evL1-sensAll}{sensor_c_pos_cv}{0.027}{0.001}{3}
\resultdef{bird_C_bases-evL1-sensAll}{sensor_dt_ms}{-0.15}{0.01}{3}
\resultdef{bird_C_bases-evL1-sensAll}{sensor_dx_px}{0.10}{0.00}{3}
\resultdef{bird_C_bases-evL1-sensAll}{sensor_dy_px}{-0.11}{0.00}{3}
\resultdef{bird_C_bases-evL1-sensAll}{sensor_warp_max_dev}{0.106}{0.002}{3}
\resultdef{bird_C_bases-evL1-sensAll}{ssim}{0.896}{0.001}{3}
\resultdef{bird_C_bases-evL1-sensAll}{train_minutes}{76}{0}{3}
\resultdef{bird_C_bases-evL1-sensAll-scene}{iter_ms_p50}{247}{2}{3}
\resultdef{bird_C_bases-evL1-sensAll-scene}{iter_ms_p95}{266}{3}{3}
\resultdef{bird_C_bases-evL1-sensAll-scene}{lpips}{0.061}{0.001}{3}
\resultdef{bird_C_bases-evL1-sensAll-scene}{mask_lpips}{0.131}{0.002}{3}
\resultdef{bird_C_bases-evL1-sensAll-scene}{mask_psnr}{25.90}{0.02}{3}
\resultdef{bird_C_bases-evL1-sensAll-scene}{mask_ssim}{0.739}{0.000}{3}
\resultdef{bird_C_bases-evL1-sensAll-scene}{mid_lpips}{0.071}{0.000}{3}
\resultdef{bird_C_bases-evL1-sensAll-scene}{mid_mask_lpips}{0.158}{0.002}{3}
\resultdef{bird_C_bases-evL1-sensAll-scene}{mid_mask_psnr}{24.64}{0.05}{3}
\resultdef{bird_C_bases-evL1-sensAll-scene}{mid_mask_ssim}{0.718}{0.001}{3}
\resultdef{bird_C_bases-evL1-sensAll-scene}{mid_psnr}{31.57}{0.06}{3}
\resultdef{bird_C_bases-evL1-sensAll-scene}{mid_ssim}{0.892}{0.000}{3}
\resultdef{bird_C_bases-evL1-sensAll-scene}{n_dynamic}{40051}{1824}{3}
\resultdef{bird_C_bases-evL1-sensAll-scene}{n_static}{75900}{5292}{3}
\resultdef{bird_C_bases-evL1-sensAll-scene}{psnr}{32.57}{0.05}{3}
\resultdef{bird_C_bases-evL1-sensAll-scene}{sensor_c_neg}{0.106}{0.001}{3}
\resultdef{bird_C_bases-evL1-sensAll-scene}{sensor_c_pos}{0.105}{0.000}{3}
\resultdef{bird_C_bases-evL1-sensAll-scene}{sensor_c_pos_cv}{0.050}{0.000}{3}
\resultdef{bird_C_bases-evL1-sensAll-scene}{sensor_dt_ms}{-0.10}{0.01}{3}
\resultdef{bird_C_bases-evL1-sensAll-scene}{sensor_dx_px}{0.29}{0.01}{3}
\resultdef{bird_C_bases-evL1-sensAll-scene}{sensor_dy_px}{0.18}{0.01}{3}
\resultdef{bird_C_bases-evL1-sensAll-scene}{sensor_warp_max_dev}{0.169}{0.002}{3}
\resultdef{bird_C_bases-evL1-sensAll-scene}{ssim}{0.896}{0.000}{3}
\resultdef{bird_C_bases-evL1-sensAll-scene}{train_minutes}{106}{1}{3}
\resultdef{bird_C_bases-evL1-sensEDI+uncal}{iter_ms_p50}{168}{1}{3}
\resultdef{bird_C_bases-evL1-sensEDI+uncal}{iter_ms_p95}{190}{1}{3}
\resultdef{bird_C_bases-evL1-sensEDI+uncal}{lpips}{0.062}{0.001}{3}
\resultdef{bird_C_bases-evL1-sensEDI+uncal}{mask_lpips}{0.130}{0.001}{3}
\resultdef{bird_C_bases-evL1-sensEDI+uncal}{mask_psnr}{25.98}{0.05}{3}
\resultdef{bird_C_bases-evL1-sensEDI+uncal}{mask_ssim}{0.740}{0.001}{3}
\resultdef{bird_C_bases-evL1-sensEDI+uncal}{mid_lpips}{0.071}{0.000}{3}
\resultdef{bird_C_bases-evL1-sensEDI+uncal}{mid_mask_lpips}{0.154}{0.001}{3}
\resultdef{bird_C_bases-evL1-sensEDI+uncal}{mid_mask_psnr}{24.73}{0.16}{3}
\resultdef{bird_C_bases-evL1-sensEDI+uncal}{mid_mask_ssim}{0.720}{0.001}{3}
\resultdef{bird_C_bases-evL1-sensEDI+uncal}{mid_psnr}{31.57}{0.10}{3}
\resultdef{bird_C_bases-evL1-sensEDI+uncal}{mid_ssim}{0.891}{0.000}{3}
\resultdef{bird_C_bases-evL1-sensEDI+uncal}{n_dynamic}{38875}{6298}{3}
\resultdef{bird_C_bases-evL1-sensEDI+uncal}{n_static}{75480}{4272}{3}
\resultdef{bird_C_bases-evL1-sensEDI+uncal}{psnr}{32.55}{0.04}{3}
\resultdef{bird_C_bases-evL1-sensEDI+uncal}{sensor_c_neg}{0.125}{0.001}{3}
\resultdef{bird_C_bases-evL1-sensEDI+uncal}{sensor_c_pos}{0.125}{0.000}{3}
\resultdef{bird_C_bases-evL1-sensEDI+uncal}{sensor_c_pos_cv}{0.027}{0.001}{3}
\resultdef{bird_C_bases-evL1-sensEDI+uncal}{sensor_dx_px}{0.12}{0.00}{3}
\resultdef{bird_C_bases-evL1-sensEDI+uncal}{sensor_dy_px}{-0.11}{0.00}{3}
\resultdef{bird_C_bases-evL1-sensEDI+uncal}{sensor_warp_max_dev}{0.106}{0.002}{3}
\resultdef{bird_C_bases-evL1-sensEDI+uncal}{ssim}{0.895}{0.000}{3}
\resultdef{bird_C_bases-evL1-sensEDI+uncal}{train_minutes}{71}{0}{3}
\resultdef{bird_C_bases-evL1-sensG}{iter_ms_p50}{140}{1}{3}
\resultdef{bird_C_bases-evL1-sensG}{iter_ms_p95}{159}{0}{3}
\resultdef{bird_C_bases-evL1-sensG}{lpips}{0.064}{0.001}{3}
\resultdef{bird_C_bases-evL1-sensG}{mask_lpips}{0.135}{0.003}{3}
\resultdef{bird_C_bases-evL1-sensG}{mask_psnr}{26.02}{0.09}{3}
\resultdef{bird_C_bases-evL1-sensG}{mask_ssim}{0.747}{0.001}{3}
\resultdef{bird_C_bases-evL1-sensG}{mid_lpips}{0.072}{0.000}{3}
\resultdef{bird_C_bases-evL1-sensG}{mid_mask_lpips}{0.158}{0.001}{3}
\resultdef{bird_C_bases-evL1-sensG}{mid_mask_psnr}{24.82}{0.07}{3}
\resultdef{bird_C_bases-evL1-sensG}{mid_mask_ssim}{0.728}{0.001}{3}
\resultdef{bird_C_bases-evL1-sensG}{mid_psnr}{31.55}{0.05}{3}
\resultdef{bird_C_bases-evL1-sensG}{mid_ssim}{0.892}{0.000}{3}
\resultdef{bird_C_bases-evL1-sensG}{n_dynamic}{35166}{4608}{3}
\resultdef{bird_C_bases-evL1-sensG}{n_static}{83046}{7802}{3}
\resultdef{bird_C_bases-evL1-sensG}{psnr}{32.47}{0.06}{3}
\resultdef{bird_C_bases-evL1-sensG}{sensor_c_neg}{0.158}{0.000}{3}
\resultdef{bird_C_bases-evL1-sensG}{sensor_c_pos}{0.157}{0.000}{3}
\resultdef{bird_C_bases-evL1-sensG}{sensor_dt_ms}{-0.13}{0.02}{3}
\resultdef{bird_C_bases-evL1-sensG}{sensor_dx_px}{0.16}{0.00}{3}
\resultdef{bird_C_bases-evL1-sensG}{sensor_dy_px}{-0.17}{0.00}{3}
\resultdef{bird_C_bases-evL1-sensG}{ssim}{0.896}{0.000}{3}
\resultdef{bird_C_bases-evL1-sensG}{train_minutes}{62}{0}{3}
\resultdef{bird_C_bases-evL1-sensT-drop10}{iter_ms_p50}{139}{1}{3}
\resultdef{bird_C_bases-evL1-sensT-drop10}{iter_ms_p95}{158}{1}{3}
\resultdef{bird_C_bases-evL1-sensT-drop10}{lpips}{0.075}{0.001}{3}
\resultdef{bird_C_bases-evL1-sensT-drop10}{mask_lpips}{0.162}{0.001}{3}
\resultdef{bird_C_bases-evL1-sensT-drop10}{mask_psnr}{24.87}{0.13}{3}
\resultdef{bird_C_bases-evL1-sensT-drop10}{mask_ssim}{0.736}{0.001}{3}
\resultdef{bird_C_bases-evL1-sensT-drop10}{mid_lpips}{0.083}{0.001}{3}
\resultdef{bird_C_bases-evL1-sensT-drop10}{mid_mask_lpips}{0.188}{0.002}{3}
\resultdef{bird_C_bases-evL1-sensT-drop10}{mid_mask_psnr}{23.66}{0.08}{3}
\resultdef{bird_C_bases-evL1-sensT-drop10}{mid_mask_ssim}{0.719}{0.000}{3}
\resultdef{bird_C_bases-evL1-sensT-drop10}{mid_psnr}{30.35}{0.11}{3}
\resultdef{bird_C_bases-evL1-sensT-drop10}{mid_ssim}{0.888}{0.001}{3}
\resultdef{bird_C_bases-evL1-sensT-drop10}{n_dynamic}{39686}{3959}{3}
\resultdef{bird_C_bases-evL1-sensT-drop10}{n_static}{92515}{7900}{3}
\resultdef{bird_C_bases-evL1-sensT-drop10}{psnr}{31.26}{0.04}{3}
\resultdef{bird_C_bases-evL1-sensT-drop10}{sensor_dt_ms}{0.10}{0.06}{3}
\resultdef{bird_C_bases-evL1-sensT-drop10}{ssim}{0.891}{0.000}{3}
\resultdef{bird_C_bases-evL1-sensT-drop10}{train_minutes}{61}{0}{3}
\resultdef{bird_C_bases-evL1act}{iter_ms_p50}{97}{3}{2}
\resultdef{bird_C_bases-evL1act}{iter_ms_p95}{114}{8}{2}
\resultdef{bird_C_bases-evL1act}{lpips}{0.074}{0.001}{2}
\resultdef{bird_C_bases-evL1act}{mask_lpips}{0.156}{0.004}{2}
\resultdef{bird_C_bases-evL1act}{mask_psnr}{25.11}{0.11}{2}
\resultdef{bird_C_bases-evL1act}{mask_ssim}{0.730}{0.000}{2}
\resultdef{bird_C_bases-evL1act}{mid_lpips}{0.082}{0.000}{2}
\resultdef{bird_C_bases-evL1act}{mid_mask_lpips}{0.176}{0.000}{2}
\resultdef{bird_C_bases-evL1act}{mid_mask_psnr}{23.97}{0.07}{2}
\resultdef{bird_C_bases-evL1act}{mid_mask_ssim}{0.711}{0.001}{2}
\resultdef{bird_C_bases-evL1act}{mid_psnr}{30.70}{0.02}{2}
\resultdef{bird_C_bases-evL1act}{mid_ssim}{0.887}{0.000}{2}
\resultdef{bird_C_bases-evL1act}{n_dynamic}{57610}{1822}{2}
\resultdef{bird_C_bases-evL1act}{n_static}{119940}{21072}{2}
\resultdef{bird_C_bases-evL1act}{psnr}{31.61}{0.04}{2}
\resultdef{bird_C_bases-evL1act}{ssim}{0.891}{0.000}{2}
\resultdef{bird_C_bases-evL1act}{train_minutes}{43}{2}{2}
\resultdef{bird_C_bases-evL1act-drop10}{iter_ms_p50}{100}{}{1}
\resultdef{bird_C_bases-evL1act-drop10}{iter_ms_p95}{125}{}{1}
\resultdef{bird_C_bases-evL1act-drop10}{lpips}{0.087}{}{1}
\resultdef{bird_C_bases-evL1act-drop10}{mask_lpips}{0.183}{}{1}
\resultdef{bird_C_bases-evL1act-drop10}{mask_psnr}{24.20}{}{1}
\resultdef{bird_C_bases-evL1act-drop10}{mask_ssim}{0.723}{}{1}
\resultdef{bird_C_bases-evL1act-drop10}{mid_lpips}{0.095}{}{1}
\resultdef{bird_C_bases-evL1act-drop10}{mid_mask_lpips}{0.202}{}{1}
\resultdef{bird_C_bases-evL1act-drop10}{mid_mask_psnr}{23.25}{}{1}
\resultdef{bird_C_bases-evL1act-drop10}{mid_mask_ssim}{0.707}{}{1}
\resultdef{bird_C_bases-evL1act-drop10}{mid_psnr}{29.81}{}{1}
\resultdef{bird_C_bases-evL1act-drop10}{mid_ssim}{0.884}{}{1}
\resultdef{bird_C_bases-evL1act-drop10}{n_dynamic}{44703}{}{1}
\resultdef{bird_C_bases-evL1act-drop10}{n_static}{150985}{}{1}
\resultdef{bird_C_bases-evL1act-drop10}{psnr}{30.63}{}{1}
\resultdef{bird_C_bases-evL1act-drop10}{ssim}{0.888}{}{1}
\resultdef{bird_C_bases-evL1act-drop10}{train_minutes}{45}{}{1}
\resultdef{bird_C_bases-evL1actcmax}{iter_ms_p50}{102}{}{1}
\resultdef{bird_C_bases-evL1actcmax}{iter_ms_p95}{138}{}{1}
\resultdef{bird_C_bases-evL1actcmax}{lpips}{0.074}{}{1}
\resultdef{bird_C_bases-evL1actcmax}{mask_lpips}{0.153}{}{1}
\resultdef{bird_C_bases-evL1actcmax}{mask_psnr}{25.19}{}{1}
\resultdef{bird_C_bases-evL1actcmax}{mask_ssim}{0.732}{}{1}
\resultdef{bird_C_bases-evL1actcmax}{mid_lpips}{0.083}{}{1}
\resultdef{bird_C_bases-evL1actcmax}{mid_mask_lpips}{0.176}{}{1}
\resultdef{bird_C_bases-evL1actcmax}{mid_mask_psnr}{24.10}{}{1}
\resultdef{bird_C_bases-evL1actcmax}{mid_mask_ssim}{0.711}{}{1}
\resultdef{bird_C_bases-evL1actcmax}{mid_psnr}{30.72}{}{1}
\resultdef{bird_C_bases-evL1actcmax}{mid_ssim}{0.887}{}{1}
\resultdef{bird_C_bases-evL1actcmax}{n_dynamic}{40813}{}{1}
\resultdef{bird_C_bases-evL1actcmax}{n_static}{103758}{}{1}
\resultdef{bird_C_bases-evL1actcmax}{psnr}{31.57}{}{1}
\resultdef{bird_C_bases-evL1actcmax}{ssim}{0.891}{}{1}
\resultdef{bird_C_bases-evL1actcmax}{train_minutes}{48}{}{1}
\resultdef{bird_C_bases-evL1actcmax-drop10}{iter_ms_p50}{106}{}{1}
\resultdef{bird_C_bases-evL1actcmax-drop10}{iter_ms_p95}{143}{}{1}
\resultdef{bird_C_bases-evL1actcmax-drop10}{lpips}{0.082}{}{1}
\resultdef{bird_C_bases-evL1actcmax-drop10}{mask_lpips}{0.170}{}{1}
\resultdef{bird_C_bases-evL1actcmax-drop10}{mask_psnr}{24.58}{}{1}
\resultdef{bird_C_bases-evL1actcmax-drop10}{mask_ssim}{0.726}{}{1}
\resultdef{bird_C_bases-evL1actcmax-drop10}{mid_lpips}{0.091}{}{1}
\resultdef{bird_C_bases-evL1actcmax-drop10}{mid_mask_lpips}{0.192}{}{1}
\resultdef{bird_C_bases-evL1actcmax-drop10}{mid_mask_psnr}{23.56}{}{1}
\resultdef{bird_C_bases-evL1actcmax-drop10}{mid_mask_ssim}{0.709}{}{1}
\resultdef{bird_C_bases-evL1actcmax-drop10}{mid_psnr}{30.16}{}{1}
\resultdef{bird_C_bases-evL1actcmax-drop10}{mid_ssim}{0.885}{}{1}
\resultdef{bird_C_bases-evL1actcmax-drop10}{n_dynamic}{49354}{}{1}
\resultdef{bird_C_bases-evL1actcmax-drop10}{n_static}{134032}{}{1}
\resultdef{bird_C_bases-evL1actcmax-drop10}{psnr}{30.96}{}{1}
\resultdef{bird_C_bases-evL1actcmax-drop10}{ssim}{0.889}{}{1}
\resultdef{bird_C_bases-evL1actcmax-drop10}{train_minutes}{50}{}{1}
\resultdef{bird_C_bases-evL1cmax}{iter_ms_p50}{93}{3}{3}
\resultdef{bird_C_bases-evL1cmax}{iter_ms_p95}{130}{3}{3}
\resultdef{bird_C_bases-evL1cmax}{lpips}{0.064}{0.001}{3}
\resultdef{bird_C_bases-evL1cmax}{mask_lpips}{0.135}{0.002}{3}
\resultdef{bird_C_bases-evL1cmax}{mask_psnr}{26.09}{0.12}{3}
\resultdef{bird_C_bases-evL1cmax}{mask_ssim}{0.749}{0.001}{3}
\resultdef{bird_C_bases-evL1cmax}{mid_lpips}{0.072}{0.001}{3}
\resultdef{bird_C_bases-evL1cmax}{mid_mask_lpips}{0.157}{0.004}{3}
\resultdef{bird_C_bases-evL1cmax}{mid_mask_psnr}{24.98}{0.18}{3}
\resultdef{bird_C_bases-evL1cmax}{mid_mask_ssim}{0.733}{0.002}{3}
\resultdef{bird_C_bases-evL1cmax}{mid_psnr}{31.56}{0.12}{3}
\resultdef{bird_C_bases-evL1cmax}{mid_ssim}{0.892}{0.000}{3}
\resultdef{bird_C_bases-evL1cmax}{n_dynamic}{42872}{3545}{3}
\resultdef{bird_C_bases-evL1cmax}{n_static}{74701}{7825}{3}
\resultdef{bird_C_bases-evL1cmax}{psnr}{32.44}{0.08}{3}
\resultdef{bird_C_bases-evL1cmax}{ssim}{0.896}{0.000}{3}
\resultdef{bird_C_bases-evL1cmax}{train_minutes}{44}{1}{3}
\resultdef{bird_C_bases-evL1cmax-drop10}{iter_ms_p50}{95}{2}{3}
\resultdef{bird_C_bases-evL1cmax-drop10}{iter_ms_p95}{131}{4}{3}
\resultdef{bird_C_bases-evL1cmax-drop10}{lpips}{0.073}{0.001}{3}
\resultdef{bird_C_bases-evL1cmax-drop10}{mask_lpips}{0.158}{0.002}{3}
\resultdef{bird_C_bases-evL1cmax-drop10}{mask_psnr}{24.93}{0.06}{3}
\resultdef{bird_C_bases-evL1cmax-drop10}{mask_ssim}{0.737}{0.001}{3}
\resultdef{bird_C_bases-evL1cmax-drop10}{mid_lpips}{0.081}{0.001}{3}
\resultdef{bird_C_bases-evL1cmax-drop10}{mid_mask_lpips}{0.183}{0.000}{3}
\resultdef{bird_C_bases-evL1cmax-drop10}{mid_mask_psnr}{23.68}{0.06}{3}
\resultdef{bird_C_bases-evL1cmax-drop10}{mid_mask_ssim}{0.720}{0.003}{3}
\resultdef{bird_C_bases-evL1cmax-drop10}{mid_psnr}{30.41}{0.09}{3}
\resultdef{bird_C_bases-evL1cmax-drop10}{mid_ssim}{0.888}{0.001}{3}
\resultdef{bird_C_bases-evL1cmax-drop10}{n_dynamic}{42381}{4296}{3}
\resultdef{bird_C_bases-evL1cmax-drop10}{n_static}{83510}{14053}{3}
\resultdef{bird_C_bases-evL1cmax-drop10}{psnr}{31.37}{0.02}{3}
\resultdef{bird_C_bases-evL1cmax-drop10}{ssim}{0.892}{0.001}{3}
\resultdef{bird_C_bases-evL1cmax-drop10}{train_minutes}{45}{1}{3}
\resultdef{bird_C_bases-evL2}{iter_ms_p50}{94}{28}{3}
\resultdef{bird_C_bases-evL2}{iter_ms_p95}{137}{81}{3}
\resultdef{bird_C_bases-evL2}{lpips}{0.063}{0.001}{3}
\resultdef{bird_C_bases-evL2}{mask_lpips}{0.134}{0.000}{3}
\resultdef{bird_C_bases-evL2}{mask_psnr}{26.30}{0.07}{3}
\resultdef{bird_C_bases-evL2}{mask_ssim}{0.750}{0.001}{3}
\resultdef{bird_C_bases-evL2}{mid_lpips}{0.072}{0.001}{3}
\resultdef{bird_C_bases-evL2}{mid_mask_lpips}{0.160}{0.003}{3}
\resultdef{bird_C_bases-evL2}{mid_mask_psnr}{24.99}{0.16}{3}
\resultdef{bird_C_bases-evL2}{mid_mask_ssim}{0.729}{0.000}{3}
\resultdef{bird_C_bases-evL2}{mid_psnr}{31.57}{0.08}{3}
\resultdef{bird_C_bases-evL2}{mid_ssim}{0.891}{0.001}{3}
\resultdef{bird_C_bases-evL2}{n_dynamic}{29753}{2557}{3}
\resultdef{bird_C_bases-evL2}{n_static}{75707}{8819}{3}
\resultdef{bird_C_bases-evL2}{psnr}{32.58}{0.02}{3}
\resultdef{bird_C_bases-evL2}{ssim}{0.895}{0.000}{3}
\resultdef{bird_C_bases-evL2}{train_minutes}{44}{16}{3}
\resultdef{bird_C_bases-evL2-drop10}{fwl}{1.017}{0.008}{3}
\resultdef{bird_C_bases-evL2-drop10}{fwl_obj}{1.035}{0.016}{3}
\resultdef{bird_C_bases-evL2-drop10}{iter_ms_p50}{97}{26}{3}
\resultdef{bird_C_bases-evL2-drop10}{iter_ms_p95}{142}{80}{3}
\resultdef{bird_C_bases-evL2-drop10}{lpips}{0.073}{0.002}{3}
\resultdef{bird_C_bases-evL2-drop10}{mask_lpips}{0.161}{0.005}{3}
\resultdef{bird_C_bases-evL2-drop10}{mask_psnr}{24.83}{0.15}{3}
\resultdef{bird_C_bases-evL2-drop10}{mask_ssim}{0.733}{0.002}{3}
\resultdef{bird_C_bases-evL2-drop10}{mid_lpips}{0.084}{0.002}{3}
\resultdef{bird_C_bases-evL2-drop10}{mid_mask_lpips}{0.192}{0.004}{3}
\resultdef{bird_C_bases-evL2-drop10}{mid_mask_psnr}{23.47}{0.08}{3}
\resultdef{bird_C_bases-evL2-drop10}{mid_mask_ssim}{0.714}{0.001}{3}
\resultdef{bird_C_bases-evL2-drop10}{mid_psnr}{30.30}{0.11}{3}
\resultdef{bird_C_bases-evL2-drop10}{mid_ssim}{0.887}{0.001}{3}
\resultdef{bird_C_bases-evL2-drop10}{n_dynamic}{42106}{4624}{3}
\resultdef{bird_C_bases-evL2-drop10}{n_static}{80438}{8279}{3}
\resultdef{bird_C_bases-evL2-drop10}{psnr}{31.33}{0.12}{3}
\resultdef{bird_C_bases-evL2-drop10}{ssim}{0.892}{0.001}{3}
\resultdef{bird_C_bases-evL2-drop10}{tides_auc_g2s}{0.575}{0.004}{3}
\resultdef{bird_C_bases-evL2-drop10}{tides_auc_s2g}{0.914}{0.003}{3}
\resultdef{bird_C_bases-evL2-drop10}{tides_f1}{0.623}{0.007}{3}
\resultdef{bird_C_bases-evL2-drop10}{tides_f1_off}{0.604}{0.006}{3}
\resultdef{bird_C_bases-evL2-drop10}{tides_f1_on}{0.643}{0.009}{3}
\resultdef{bird_C_bases-evL2-drop10}{tides_lnn}{0.340}{0.004}{3}
\resultdef{bird_C_bases-evL2-drop10}{tides_ratio}{0.47}{0.02}{3}
\resultdef{bird_C_bases-evL2-drop10}{train_minutes}{45}{15}{3}
\resultdef{bird_C_bases-evL3}{iter_ms_p50}{330}{110}{3}
\resultdef{bird_C_bases-evL3}{iter_ms_p95}{369}{123}{3}
\resultdef{bird_C_bases-evL3}{lpips}{0.063}{0.001}{3}
\resultdef{bird_C_bases-evL3}{mask_lpips}{0.136}{0.003}{3}
\resultdef{bird_C_bases-evL3}{mask_psnr}{26.18}{0.03}{3}
\resultdef{bird_C_bases-evL3}{mask_ssim}{0.751}{0.001}{3}
\resultdef{bird_C_bases-evL3}{mid_lpips}{0.072}{0.001}{3}
\resultdef{bird_C_bases-evL3}{mid_mask_lpips}{0.163}{0.003}{3}
\resultdef{bird_C_bases-evL3}{mid_mask_psnr}{24.90}{0.01}{3}
\resultdef{bird_C_bases-evL3}{mid_mask_ssim}{0.731}{0.000}{3}
\resultdef{bird_C_bases-evL3}{mid_psnr}{31.52}{0.01}{3}
\resultdef{bird_C_bases-evL3}{mid_ssim}{0.892}{0.000}{3}
\resultdef{bird_C_bases-evL3}{n_dynamic}{36182}{6928}{3}
\resultdef{bird_C_bases-evL3}{n_static}{79346}{8244}{3}
\resultdef{bird_C_bases-evL3}{psnr}{32.51}{0.02}{3}
\resultdef{bird_C_bases-evL3}{ssim}{0.896}{0.000}{3}
\resultdef{bird_C_bases-evL3}{train_minutes}{140}{45}{3}
\resultdef{bird_C_bases-evL3-drop10}{iter_ms_p50}{341}{131}{3}
\resultdef{bird_C_bases-evL3-drop10}{iter_ms_p95}{434}{230}{3}
\resultdef{bird_C_bases-evL3-drop10}{lpips}{0.074}{0.001}{3}
\resultdef{bird_C_bases-evL3-drop10}{mask_lpips}{0.163}{0.002}{3}
\resultdef{bird_C_bases-evL3-drop10}{mask_psnr}{24.74}{0.04}{3}
\resultdef{bird_C_bases-evL3-drop10}{mask_ssim}{0.732}{0.000}{3}
\resultdef{bird_C_bases-evL3-drop10}{mid_lpips}{0.084}{0.001}{3}
\resultdef{bird_C_bases-evL3-drop10}{mid_mask_lpips}{0.194}{0.003}{3}
\resultdef{bird_C_bases-evL3-drop10}{mid_mask_psnr}{23.38}{0.01}{3}
\resultdef{bird_C_bases-evL3-drop10}{mid_mask_ssim}{0.713}{0.002}{3}
\resultdef{bird_C_bases-evL3-drop10}{mid_psnr}{30.20}{0.13}{3}
\resultdef{bird_C_bases-evL3-drop10}{mid_ssim}{0.887}{0.001}{3}
\resultdef{bird_C_bases-evL3-drop10}{n_dynamic}{43310}{2665}{3}
\resultdef{bird_C_bases-evL3-drop10}{n_static}{80299}{14224}{3}
\resultdef{bird_C_bases-evL3-drop10}{psnr}{31.27}{0.11}{3}
\resultdef{bird_C_bases-evL3-drop10}{ssim}{0.891}{0.001}{3}
\resultdef{bird_C_bases-evL3-drop10}{train_minutes}{146}{54}{3}
\resultdef{bird_C_bases-evanchor}{iter_ms_p50}{49}{4}{3}
\resultdef{bird_C_bases-evanchor}{iter_ms_p95}{62}{6}{3}
\resultdef{bird_C_bases-evanchor}{lpips}{0.070}{0.002}{3}
\resultdef{bird_C_bases-evanchor}{mask_lpips}{0.149}{0.004}{3}
\resultdef{bird_C_bases-evanchor}{mask_psnr}{26.07}{0.08}{3}
\resultdef{bird_C_bases-evanchor}{mask_ssim}{0.752}{0.002}{3}
\resultdef{bird_C_bases-evanchor}{mid_lpips}{0.079}{0.002}{3}
\resultdef{bird_C_bases-evanchor}{mid_mask_lpips}{0.175}{0.003}{3}
\resultdef{bird_C_bases-evanchor}{mid_mask_psnr}{25.01}{0.11}{3}
\resultdef{bird_C_bases-evanchor}{mid_mask_ssim}{0.736}{0.001}{3}
\resultdef{bird_C_bases-evanchor}{mid_psnr}{31.36}{0.06}{3}
\resultdef{bird_C_bases-evanchor}{mid_ssim}{0.891}{0.000}{3}
\resultdef{bird_C_bases-evanchor}{n_dynamic}{46615}{6529}{3}
\resultdef{bird_C_bases-evanchor}{n_static}{92636}{12896}{3}
\resultdef{bird_C_bases-evanchor}{psnr}{32.15}{0.04}{3}
\resultdef{bird_C_bases-evanchor}{ssim}{0.894}{0.000}{3}
\resultdef{bird_C_bases-evanchor}{train_minutes}{23}{2}{3}
\resultdef{bird_C_bases-evanchor-drop10}{fid_chain}{0.73}{}{1}
\resultdef{bird_C_bases-evanchor-drop10}{fid_r2}{0.22}{}{1}
\resultdef{bird_C_bases-evanchor-drop10}{fid_sign}{0.922}{}{1}
\resultdef{bird_C_bases-evanchor-drop10}{fwl}{0.999}{0.002}{3}
\resultdef{bird_C_bases-evanchor-drop10}{fwl_obj}{1.001}{0.005}{3}
\resultdef{bird_C_bases-evanchor-drop10}{iter_ms_p50}{62}{32}{3}
\resultdef{bird_C_bases-evanchor-drop10}{iter_ms_p95}{92}{63}{3}
\resultdef{bird_C_bases-evanchor-drop10}{lpips}{0.098}{0.001}{3}
\resultdef{bird_C_bases-evanchor-drop10}{mask_lpips}{0.212}{0.004}{3}
\resultdef{bird_C_bases-evanchor-drop10}{mask_psnr}{23.62}{0.03}{3}
\resultdef{bird_C_bases-evanchor-drop10}{mask_ssim}{0.723}{0.001}{3}
\resultdef{bird_C_bases-evanchor-drop10}{mid_lpips}{0.108}{0.000}{3}
\resultdef{bird_C_bases-evanchor-drop10}{mid_mask_lpips}{0.241}{0.002}{3}
\resultdef{bird_C_bases-evanchor-drop10}{mid_mask_psnr}{22.64}{0.03}{3}
\resultdef{bird_C_bases-evanchor-drop10}{mid_mask_ssim}{0.711}{0.001}{3}
\resultdef{bird_C_bases-evanchor-drop10}{mid_psnr}{29.04}{0.09}{3}
\resultdef{bird_C_bases-evanchor-drop10}{mid_ssim}{0.880}{0.000}{3}
\resultdef{bird_C_bases-evanchor-drop10}{n_dynamic}{50137}{14187}{3}
\resultdef{bird_C_bases-evanchor-drop10}{n_static}{103724}{11063}{3}
\resultdef{bird_C_bases-evanchor-drop10}{psnr}{29.72}{0.08}{3}
\resultdef{bird_C_bases-evanchor-drop10}{ssim}{0.884}{0.000}{3}
\resultdef{bird_C_bases-evanchor-drop10}{tides_auc_g2s}{0.442}{0.003}{3}
\resultdef{bird_C_bases-evanchor-drop10}{tides_auc_s2g}{0.902}{0.006}{3}
\resultdef{bird_C_bases-evanchor-drop10}{tides_f1}{0.500}{0.007}{3}
\resultdef{bird_C_bases-evanchor-drop10}{tides_f1_off}{0.487}{0.008}{3}
\resultdef{bird_C_bases-evanchor-drop10}{tides_f1_on}{0.514}{0.007}{3}
\resultdef{bird_C_bases-evanchor-drop10}{tides_lnn}{0.415}{0.005}{3}
\resultdef{bird_C_bases-evanchor-drop10}{tides_ratio}{0.30}{0.01}{3}
\resultdef{bird_C_bases-evanchor-drop10}{train_minutes}{29}{15}{3}
\resultdef{bird_C_bases-evchain}{iter_ms_p50}{84}{8}{3}
\resultdef{bird_C_bases-evchain}{iter_ms_p95}{99}{11}{3}
\resultdef{bird_C_bases-evchain}{lpips}{0.063}{0.002}{3}
\resultdef{bird_C_bases-evchain}{mask_lpips}{0.133}{0.003}{3}
\resultdef{bird_C_bases-evchain}{mask_psnr}{26.15}{0.08}{3}
\resultdef{bird_C_bases-evchain}{mask_ssim}{0.750}{0.001}{3}
\resultdef{bird_C_bases-evchain}{mid_lpips}{0.071}{0.001}{3}
\resultdef{bird_C_bases-evchain}{mid_mask_lpips}{0.156}{0.003}{3}
\resultdef{bird_C_bases-evchain}{mid_mask_psnr}{24.98}{0.06}{3}
\resultdef{bird_C_bases-evchain}{mid_mask_ssim}{0.731}{0.001}{3}
\resultdef{bird_C_bases-evchain}{mid_psnr}{31.60}{0.03}{3}
\resultdef{bird_C_bases-evchain}{mid_ssim}{0.892}{0.000}{3}
\resultdef{bird_C_bases-evchain}{n_dynamic}{39673}{10457}{3}
\resultdef{bird_C_bases-evchain}{n_static}{78147}{15843}{3}
\resultdef{bird_C_bases-evchain}{psnr}{32.46}{0.05}{3}
\resultdef{bird_C_bases-evchain}{ssim}{0.896}{0.000}{3}
\resultdef{bird_C_bases-evchain}{train_minutes}{37}{4}{3}
\resultdef{bird_C_bases-evchain-drop10}{fid_chain}{0.60}{}{1}
\resultdef{bird_C_bases-evchain-drop10}{fid_r2}{0.26}{}{1}
\resultdef{bird_C_bases-evchain-drop10}{fid_sign}{0.941}{}{1}
\resultdef{bird_C_bases-evchain-drop10}{fwl}{1.023}{0.006}{3}
\resultdef{bird_C_bases-evchain-drop10}{fwl_obj}{1.048}{0.013}{3}
\resultdef{bird_C_bases-evchain-drop10}{iter_ms_p50}{130}{92}{3}
\resultdef{bird_C_bases-evchain-drop10}{iter_ms_p95}{156}{113}{3}
\resultdef{bird_C_bases-evchain-drop10}{lpips}{0.074}{0.002}{3}
\resultdef{bird_C_bases-evchain-drop10}{mask_lpips}{0.159}{0.005}{3}
\resultdef{bird_C_bases-evchain-drop10}{mask_psnr}{25.03}{0.10}{3}
\resultdef{bird_C_bases-evchain-drop10}{mask_ssim}{0.737}{0.001}{3}
\resultdef{bird_C_bases-evchain-drop10}{mid_lpips}{0.083}{0.002}{3}
\resultdef{bird_C_bases-evchain-drop10}{mid_mask_lpips}{0.187}{0.006}{3}
\resultdef{bird_C_bases-evchain-drop10}{mid_mask_psnr}{23.71}{0.11}{3}
\resultdef{bird_C_bases-evchain-drop10}{mid_mask_ssim}{0.719}{0.002}{3}
\resultdef{bird_C_bases-evchain-drop10}{mid_psnr}{30.38}{0.11}{3}
\resultdef{bird_C_bases-evchain-drop10}{mid_ssim}{0.888}{0.000}{3}
\resultdef{bird_C_bases-evchain-drop10}{n_dynamic}{32957}{511}{3}
\resultdef{bird_C_bases-evchain-drop10}{n_static}{76330}{8320}{3}
\resultdef{bird_C_bases-evchain-drop10}{psnr}{31.38}{0.10}{3}
\resultdef{bird_C_bases-evchain-drop10}{ssim}{0.892}{0.000}{3}
\resultdef{bird_C_bases-evchain-drop10}{tides_auc_g2s}{0.585}{0.005}{3}
\resultdef{bird_C_bases-evchain-drop10}{tides_auc_s2g}{0.915}{0.005}{3}
\resultdef{bird_C_bases-evchain-drop10}{tides_f1}{0.625}{0.016}{3}
\resultdef{bird_C_bases-evchain-drop10}{tides_f1_off}{0.609}{0.010}{3}
\resultdef{bird_C_bases-evchain-drop10}{tides_f1_on}{0.642}{0.023}{3}
\resultdef{bird_C_bases-evchain-drop10}{tides_lnn}{0.334}{0.007}{3}
\resultdef{bird_C_bases-evchain-drop10}{tides_ratio}{0.51}{0.04}{3}
\resultdef{bird_C_bases-evchain-drop10}{train_minutes}{57}{39}{3}
\resultdef{bird_C_bases-evchain-drop10-nasg}{iter_ms_p50}{85}{4}{3}
\resultdef{bird_C_bases-evchain-drop10-nasg}{iter_ms_p95}{101}{4}{3}
\resultdef{bird_C_bases-evchain-drop10-nasg}{lpips}{0.074}{0.001}{3}
\resultdef{bird_C_bases-evchain-drop10-nasg}{mask_lpips}{0.155}{0.002}{3}
\resultdef{bird_C_bases-evchain-drop10-nasg}{mask_psnr}{25.01}{0.06}{3}
\resultdef{bird_C_bases-evchain-drop10-nasg}{mask_ssim}{0.737}{0.001}{3}
\resultdef{bird_C_bases-evchain-drop10-nasg}{mid_lpips}{0.083}{0.002}{3}
\resultdef{bird_C_bases-evchain-drop10-nasg}{mid_mask_lpips}{0.184}{0.003}{3}
\resultdef{bird_C_bases-evchain-drop10-nasg}{mid_mask_psnr}{23.62}{0.11}{3}
\resultdef{bird_C_bases-evchain-drop10-nasg}{mid_mask_ssim}{0.718}{0.001}{3}
\resultdef{bird_C_bases-evchain-drop10-nasg}{mid_psnr}{30.30}{0.14}{3}
\resultdef{bird_C_bases-evchain-drop10-nasg}{mid_ssim}{0.887}{0.001}{3}
\resultdef{bird_C_bases-evchain-drop10-nasg}{n_dynamic}{35406}{1613}{3}
\resultdef{bird_C_bases-evchain-drop10-nasg}{n_static}{69362}{3122}{3}
\resultdef{bird_C_bases-evchain-drop10-nasg}{psnr}{31.32}{0.14}{3}
\resultdef{bird_C_bases-evchain-drop10-nasg}{ssim}{0.891}{0.001}{3}
\resultdef{bird_C_bases-evchain-drop10-nasg}{train_minutes}{39}{2}{3}
\resultdef{bird_C_bases-evchain-drop10-sh_local}{iter_ms_p50}{90}{6}{2}
\resultdef{bird_C_bases-evchain-drop10-sh_local}{iter_ms_p95}{107}{8}{2}
\resultdef{bird_C_bases-evchain-drop10-sh_local}{lpips}{0.073}{0.002}{2}
\resultdef{bird_C_bases-evchain-drop10-sh_local}{mask_lpips}{0.158}{0.003}{2}
\resultdef{bird_C_bases-evchain-drop10-sh_local}{mask_psnr}{24.93}{0.08}{2}
\resultdef{bird_C_bases-evchain-drop10-sh_local}{mask_ssim}{0.736}{0.001}{2}
\resultdef{bird_C_bases-evchain-drop10-sh_local}{mid_lpips}{0.082}{0.002}{2}
\resultdef{bird_C_bases-evchain-drop10-sh_local}{mid_mask_lpips}{0.185}{0.003}{2}
\resultdef{bird_C_bases-evchain-drop10-sh_local}{mid_mask_psnr}{23.67}{0.01}{2}
\resultdef{bird_C_bases-evchain-drop10-sh_local}{mid_mask_ssim}{0.718}{0.000}{2}
\resultdef{bird_C_bases-evchain-drop10-sh_local}{mid_psnr}{30.31}{0.12}{2}
\resultdef{bird_C_bases-evchain-drop10-sh_local}{mid_ssim}{0.888}{0.000}{2}
\resultdef{bird_C_bases-evchain-drop10-sh_local}{n_dynamic}{43654}{8704}{2}
\resultdef{bird_C_bases-evchain-drop10-sh_local}{n_static}{85704}{8062}{2}
\resultdef{bird_C_bases-evchain-drop10-sh_local}{psnr}{31.32}{0.08}{2}
\resultdef{bird_C_bases-evchain-drop10-sh_local}{ssim}{0.892}{0.000}{2}
\resultdef{bird_C_bases-evchain-drop10-sh_local}{train_minutes}{41}{2}{2}
\resultdef{bird_C_bases-evchain-exp10+uncal}{iter_ms_p50}{285}{142}{3}
\resultdef{bird_C_bases-evchain-exp10+uncal}{iter_ms_p95}{373}{195}{3}
\resultdef{bird_C_bases-evchain-exp10+uncal}{lpips}{0.064}{0.001}{3}
\resultdef{bird_C_bases-evchain-exp10+uncal}{mask_lpips}{0.135}{0.002}{3}
\resultdef{bird_C_bases-evchain-exp10+uncal}{mask_psnr}{26.15}{0.08}{3}
\resultdef{bird_C_bases-evchain-exp10+uncal}{mask_ssim}{0.750}{0.001}{3}
\resultdef{bird_C_bases-evchain-exp10+uncal}{mid_lpips}{0.072}{0.001}{3}
\resultdef{bird_C_bases-evchain-exp10+uncal}{mid_mask_lpips}{0.158}{0.001}{3}
\resultdef{bird_C_bases-evchain-exp10+uncal}{mid_mask_psnr}{24.94}{0.12}{3}
\resultdef{bird_C_bases-evchain-exp10+uncal}{mid_mask_ssim}{0.731}{0.001}{3}
\resultdef{bird_C_bases-evchain-exp10+uncal}{mid_psnr}{31.60}{0.07}{3}
\resultdef{bird_C_bases-evchain-exp10+uncal}{mid_ssim}{0.892}{0.000}{3}
\resultdef{bird_C_bases-evchain-exp10+uncal}{n_dynamic}{41976}{10297}{3}
\resultdef{bird_C_bases-evchain-exp10+uncal}{n_static}{69547}{9164}{3}
\resultdef{bird_C_bases-evchain-exp10+uncal}{psnr}{32.50}{0.09}{3}
\resultdef{bird_C_bases-evchain-exp10+uncal}{ssim}{0.896}{0.000}{3}
\resultdef{bird_C_bases-evchain-exp10+uncal}{train_minutes}{128}{63}{3}
\resultdef{bird_C_bases-evchain-exp10-drop10+uncal}{iter_ms_p50}{184}{108}{3}
\resultdef{bird_C_bases-evchain-exp10-drop10+uncal}{iter_ms_p95}{226}{136}{3}
\resultdef{bird_C_bases-evchain-exp10-drop10+uncal}{lpips}{0.074}{0.000}{3}
\resultdef{bird_C_bases-evchain-exp10-drop10+uncal}{mask_lpips}{0.161}{0.001}{3}
\resultdef{bird_C_bases-evchain-exp10-drop10+uncal}{mask_psnr}{24.87}{0.08}{3}
\resultdef{bird_C_bases-evchain-exp10-drop10+uncal}{mask_ssim}{0.735}{0.002}{3}
\resultdef{bird_C_bases-evchain-exp10-drop10+uncal}{mid_lpips}{0.083}{0.001}{3}
\resultdef{bird_C_bases-evchain-exp10-drop10+uncal}{mid_mask_lpips}{0.190}{0.003}{3}
\resultdef{bird_C_bases-evchain-exp10-drop10+uncal}{mid_mask_psnr}{23.57}{0.15}{3}
\resultdef{bird_C_bases-evchain-exp10-drop10+uncal}{mid_mask_ssim}{0.716}{0.003}{3}
\resultdef{bird_C_bases-evchain-exp10-drop10+uncal}{mid_psnr}{30.34}{0.14}{3}
\resultdef{bird_C_bases-evchain-exp10-drop10+uncal}{mid_ssim}{0.888}{0.001}{3}
\resultdef{bird_C_bases-evchain-exp10-drop10+uncal}{n_dynamic}{42184}{6410}{3}
\resultdef{bird_C_bases-evchain-exp10-drop10+uncal}{n_static}{69963}{8141}{3}
\resultdef{bird_C_bases-evchain-exp10-drop10+uncal}{psnr}{31.33}{0.10}{3}
\resultdef{bird_C_bases-evchain-exp10-drop10+uncal}{ssim}{0.892}{0.001}{3}
\resultdef{bird_C_bases-evchain-exp10-drop10+uncal}{train_minutes}{83}{48}{3}
\resultdef{bird_C_bases-evchain-exp10-smoke+uncal}{iter_ms_p50}{15}{}{1}
\resultdef{bird_C_bases-evchain-exp10-smoke+uncal}{iter_ms_p95}{56}{}{1}
\resultdef{bird_C_bases-evchain-exp10-smoke+uncal}{lpips}{0.124}{}{1}
\resultdef{bird_C_bases-evchain-exp10-smoke+uncal}{mask_lpips}{0.307}{}{1}
\resultdef{bird_C_bases-evchain-exp10-smoke+uncal}{mask_psnr}{21.44}{}{1}
\resultdef{bird_C_bases-evchain-exp10-smoke+uncal}{mask_ssim}{0.720}{}{1}
\resultdef{bird_C_bases-evchain-exp10-smoke+uncal}{mid_lpips}{0.133}{}{1}
\resultdef{bird_C_bases-evchain-exp10-smoke+uncal}{mid_mask_lpips}{0.328}{}{1}
\resultdef{bird_C_bases-evchain-exp10-smoke+uncal}{mid_mask_psnr}{20.25}{}{1}
\resultdef{bird_C_bases-evchain-exp10-smoke+uncal}{mid_mask_ssim}{0.707}{}{1}
\resultdef{bird_C_bases-evchain-exp10-smoke+uncal}{mid_psnr}{26.84}{}{1}
\resultdef{bird_C_bases-evchain-exp10-smoke+uncal}{mid_ssim}{0.882}{}{1}
\resultdef{bird_C_bases-evchain-exp10-smoke+uncal}{n_dynamic}{11331}{}{1}
\resultdef{bird_C_bases-evchain-exp10-smoke+uncal}{n_static}{34083}{}{1}
\resultdef{bird_C_bases-evchain-exp10-smoke+uncal}{psnr}{28.00}{}{1}
\resultdef{bird_C_bases-evchain-exp10-smoke+uncal}{ssim}{0.885}{}{1}
\resultdef{bird_C_bases-evchain-exp10-smoke+uncal}{train_minutes}{2}{}{1}
\resultdef{bird_C_bases-evchain-exp10-smoke2+uncal}{iter_ms_p50}{81}{}{1}
\resultdef{bird_C_bases-evchain-exp10-smoke2+uncal}{iter_ms_p95}{117}{}{1}
\resultdef{bird_C_bases-evchain-exp10-smoke2+uncal}{lpips}{0.114}{}{1}
\resultdef{bird_C_bases-evchain-exp10-smoke2+uncal}{mask_lpips}{0.276}{}{1}
\resultdef{bird_C_bases-evchain-exp10-smoke2+uncal}{mask_psnr}{24.02}{}{1}
\resultdef{bird_C_bases-evchain-exp10-smoke2+uncal}{mask_ssim}{0.746}{}{1}
\resultdef{bird_C_bases-evchain-exp10-smoke2+uncal}{mid_lpips}{0.117}{}{1}
\resultdef{bird_C_bases-evchain-exp10-smoke2+uncal}{mid_mask_lpips}{0.291}{}{1}
\resultdef{bird_C_bases-evchain-exp10-smoke2+uncal}{mid_mask_psnr}{23.15}{}{1}
\resultdef{bird_C_bases-evchain-exp10-smoke2+uncal}{mid_mask_ssim}{0.736}{}{1}
\resultdef{bird_C_bases-evchain-exp10-smoke2+uncal}{mid_psnr}{29.31}{}{1}
\resultdef{bird_C_bases-evchain-exp10-smoke2+uncal}{mid_ssim}{0.885}{}{1}
\resultdef{bird_C_bases-evchain-exp10-smoke2+uncal}{n_dynamic}{16663}{}{1}
\resultdef{bird_C_bases-evchain-exp10-smoke2+uncal}{n_static}{40030}{}{1}
\resultdef{bird_C_bases-evchain-exp10-smoke2+uncal}{psnr}{29.87}{}{1}
\resultdef{bird_C_bases-evchain-exp10-smoke2+uncal}{ssim}{0.886}{}{1}
\resultdef{bird_C_bases-evchain-exp10-smoke2+uncal}{train_minutes}{5}{}{1}
\resultdef{bird_C_bases-evchain-lut-drop10}{iter_ms_p50}{209}{12}{3}
\resultdef{bird_C_bases-evchain-lut-drop10}{iter_ms_p95}{406}{70}{3}
\resultdef{bird_C_bases-evchain-lut-drop10}{lpips}{0.066}{0.001}{3}
\resultdef{bird_C_bases-evchain-lut-drop10}{mask_lpips}{0.143}{0.003}{3}
\resultdef{bird_C_bases-evchain-lut-drop10}{mask_psnr}{25.28}{0.12}{3}
\resultdef{bird_C_bases-evchain-lut-drop10}{mask_ssim}{0.733}{0.001}{3}
\resultdef{bird_C_bases-evchain-lut-drop10}{mid_lpips}{0.075}{0.002}{3}
\resultdef{bird_C_bases-evchain-lut-drop10}{mid_mask_lpips}{0.171}{0.001}{3}
\resultdef{bird_C_bases-evchain-lut-drop10}{mid_mask_psnr}{23.95}{0.01}{3}
\resultdef{bird_C_bases-evchain-lut-drop10}{mid_mask_ssim}{0.712}{0.003}{3}
\resultdef{bird_C_bases-evchain-lut-drop10}{mid_psnr}{30.90}{0.07}{3}
\resultdef{bird_C_bases-evchain-lut-drop10}{mid_ssim}{0.889}{0.001}{3}
\resultdef{bird_C_bases-evchain-lut-drop10}{n_dynamic}{44921}{14121}{3}
\resultdef{bird_C_bases-evchain-lut-drop10}{n_static}{68351}{2709}{3}
\resultdef{bird_C_bases-evchain-lut-drop10}{psnr}{31.95}{0.11}{3}
\resultdef{bird_C_bases-evchain-lut-drop10}{ssim}{0.893}{0.001}{3}
\resultdef{bird_C_bases-evchain-lut-drop10}{train_minutes}{117}{7}{3}
\resultdef{bird_C_bases-evchaintan-drop10}{iter_ms_p50}{270}{2}{3}
\resultdef{bird_C_bases-evchaintan-drop10}{iter_ms_p95}{310}{6}{3}
\resultdef{bird_C_bases-evchaintan-drop10}{lpips}{0.074}{0.001}{3}
\resultdef{bird_C_bases-evchaintan-drop10}{mask_lpips}{0.158}{0.003}{3}
\resultdef{bird_C_bases-evchaintan-drop10}{mask_psnr}{24.92}{0.10}{3}
\resultdef{bird_C_bases-evchaintan-drop10}{mask_ssim}{0.734}{0.000}{3}
\resultdef{bird_C_bases-evchaintan-drop10}{mid_lpips}{0.084}{0.001}{3}
\resultdef{bird_C_bases-evchaintan-drop10}{mid_mask_lpips}{0.186}{0.002}{3}
\resultdef{bird_C_bases-evchaintan-drop10}{mid_mask_psnr}{23.55}{0.09}{3}
\resultdef{bird_C_bases-evchaintan-drop10}{mid_mask_ssim}{0.715}{0.002}{3}
\resultdef{bird_C_bases-evchaintan-drop10}{mid_psnr}{30.23}{0.10}{3}
\resultdef{bird_C_bases-evchaintan-drop10}{mid_ssim}{0.886}{0.001}{3}
\resultdef{bird_C_bases-evchaintan-drop10}{n_dynamic}{40033}{5830}{3}
\resultdef{bird_C_bases-evchaintan-drop10}{n_static}{72728}{13752}{3}
\resultdef{bird_C_bases-evchaintan-drop10}{psnr}{31.26}{0.09}{3}
\resultdef{bird_C_bases-evchaintan-drop10}{ssim}{0.891}{0.000}{3}
\resultdef{bird_C_bases-evchaintan-drop10}{train_minutes}{117}{2}{3}
\resultdef{bird_C_bases-evchainw10}{iter_ms_p50}{84}{2}{3}
\resultdef{bird_C_bases-evchainw10}{iter_ms_p95}{104}{6}{3}
\resultdef{bird_C_bases-evchainw10}{lpips}{0.089}{0.002}{3}
\resultdef{bird_C_bases-evchainw10}{mask_lpips}{0.183}{0.005}{3}
\resultdef{bird_C_bases-evchainw10}{mask_psnr}{24.48}{0.18}{3}
\resultdef{bird_C_bases-evchainw10}{mask_ssim}{0.737}{0.003}{3}
\resultdef{bird_C_bases-evchainw10}{mid_lpips}{0.094}{0.002}{3}
\resultdef{bird_C_bases-evchainw10}{mid_mask_lpips}{0.195}{0.007}{3}
\resultdef{bird_C_bases-evchainw10}{mid_mask_psnr}{23.58}{0.18}{3}
\resultdef{bird_C_bases-evchainw10}{mid_mask_ssim}{0.723}{0.003}{3}
\resultdef{bird_C_bases-evchainw10}{mid_psnr}{29.92}{0.36}{3}
\resultdef{bird_C_bases-evchainw10}{mid_ssim}{0.884}{0.002}{3}
\resultdef{bird_C_bases-evchainw10}{n_dynamic}{42904}{12414}{3}
\resultdef{bird_C_bases-evchainw10}{n_static}{104916}{17824}{3}
\resultdef{bird_C_bases-evchainw10}{psnr}{30.57}{0.35}{3}
\resultdef{bird_C_bases-evchainw10}{ssim}{0.886}{0.002}{3}
\resultdef{bird_C_bases-evchainw10}{train_minutes}{38}{1}{3}
\resultdef{bird_C_bases-evhuber-cgrad-bidir-drop10}{iter_ms_p50}{90}{1}{3}
\resultdef{bird_C_bases-evhuber-cgrad-bidir-drop10}{iter_ms_p95}{104}{1}{3}
\resultdef{bird_C_bases-evhuber-cgrad-bidir-drop10}{lpips}{0.073}{0.001}{3}
\resultdef{bird_C_bases-evhuber-cgrad-bidir-drop10}{mask_lpips}{0.165}{0.002}{3}
\resultdef{bird_C_bases-evhuber-cgrad-bidir-drop10}{mask_psnr}{24.47}{0.13}{3}
\resultdef{bird_C_bases-evhuber-cgrad-bidir-drop10}{mask_ssim}{0.722}{0.002}{3}
\resultdef{bird_C_bases-evhuber-cgrad-bidir-drop10}{mid_lpips}{0.085}{0.001}{3}
\resultdef{bird_C_bases-evhuber-cgrad-bidir-drop10}{mid_mask_lpips}{0.199}{0.002}{3}
\resultdef{bird_C_bases-evhuber-cgrad-bidir-drop10}{mid_mask_psnr}{23.22}{0.06}{3}
\resultdef{bird_C_bases-evhuber-cgrad-bidir-drop10}{mid_mask_ssim}{0.706}{0.001}{3}
\resultdef{bird_C_bases-evhuber-cgrad-bidir-drop10}{mid_psnr}{30.18}{0.03}{3}
\resultdef{bird_C_bases-evhuber-cgrad-bidir-drop10}{mid_ssim}{0.886}{0.000}{3}
\resultdef{bird_C_bases-evhuber-cgrad-bidir-drop10}{n_dynamic}{38566}{17599}{3}
\resultdef{bird_C_bases-evhuber-cgrad-bidir-drop10}{n_static}{92520}{4331}{3}
\resultdef{bird_C_bases-evhuber-cgrad-bidir-drop10}{psnr}{31.21}{0.05}{3}
\resultdef{bird_C_bases-evhuber-cgrad-bidir-drop10}{ssim}{0.891}{0.000}{3}
\resultdef{bird_C_bases-evhuber-cgrad-bidir-drop10}{train_minutes}{40}{0}{3}
\resultdef{bird_C_bases-evhuber-cgrad-drop10}{iter_ms_p50}{88}{1}{3}
\resultdef{bird_C_bases-evhuber-cgrad-drop10}{iter_ms_p95}{102}{2}{3}
\resultdef{bird_C_bases-evhuber-cgrad-drop10}{lpips}{0.071}{0.000}{3}
\resultdef{bird_C_bases-evhuber-cgrad-drop10}{mask_lpips}{0.162}{0.001}{3}
\resultdef{bird_C_bases-evhuber-cgrad-drop10}{mask_psnr}{24.47}{0.04}{3}
\resultdef{bird_C_bases-evhuber-cgrad-drop10}{mask_ssim}{0.723}{0.001}{3}
\resultdef{bird_C_bases-evhuber-cgrad-drop10}{mid_lpips}{0.083}{0.001}{3}
\resultdef{bird_C_bases-evhuber-cgrad-drop10}{mid_mask_lpips}{0.198}{0.003}{3}
\resultdef{bird_C_bases-evhuber-cgrad-drop10}{mid_mask_psnr}{23.07}{0.03}{3}
\resultdef{bird_C_bases-evhuber-cgrad-drop10}{mid_mask_ssim}{0.705}{0.001}{3}
\resultdef{bird_C_bases-evhuber-cgrad-drop10}{mid_psnr}{30.18}{0.08}{3}
\resultdef{bird_C_bases-evhuber-cgrad-drop10}{mid_ssim}{0.887}{0.001}{3}
\resultdef{bird_C_bases-evhuber-cgrad-drop10}{n_dynamic}{37921}{4787}{3}
\resultdef{bird_C_bases-evhuber-cgrad-drop10}{n_static}{79711}{8539}{3}
\resultdef{bird_C_bases-evhuber-cgrad-drop10}{psnr}{31.32}{0.10}{3}
\resultdef{bird_C_bases-evhuber-cgrad-drop10}{ssim}{0.892}{0.001}{3}
\resultdef{bird_C_bases-evhuber-cgrad-drop10}{train_minutes}{39}{1}{3}
\resultdef{bird_C_bases-evhuber-edens}{iter_ms_p50}{220}{31}{3}
\resultdef{bird_C_bases-evhuber-edens}{iter_ms_p95}{422}{122}{3}
\resultdef{bird_C_bases-evhuber-edens}{lpips}{0.065}{0.000}{3}
\resultdef{bird_C_bases-evhuber-edens}{mask_lpips}{0.144}{0.001}{3}
\resultdef{bird_C_bases-evhuber-edens}{mask_psnr}{25.85}{0.04}{3}
\resultdef{bird_C_bases-evhuber-edens}{mask_ssim}{0.745}{0.000}{3}
\resultdef{bird_C_bases-evhuber-edens}{mid_lpips}{0.075}{0.000}{3}
\resultdef{bird_C_bases-evhuber-edens}{mid_mask_lpips}{0.176}{0.001}{3}
\resultdef{bird_C_bases-evhuber-edens}{mid_mask_psnr}{24.48}{0.10}{3}
\resultdef{bird_C_bases-evhuber-edens}{mid_mask_ssim}{0.724}{0.001}{3}
\resultdef{bird_C_bases-evhuber-edens}{mid_psnr}{31.44}{0.07}{3}
\resultdef{bird_C_bases-evhuber-edens}{mid_ssim}{0.893}{0.000}{3}
\resultdef{bird_C_bases-evhuber-edens}{n_dynamic}{13799}{430}{3}
\resultdef{bird_C_bases-evhuber-edens}{n_static}{35610}{4302}{3}
\resultdef{bird_C_bases-evhuber-edens}{psnr}{32.50}{0.04}{3}
\resultdef{bird_C_bases-evhuber-edens}{ssim}{0.898}{0.000}{3}
\resultdef{bird_C_bases-evhuber-edens}{train_minutes}{118}{19}{3}
\resultdef{bird_C_bases-evhuber-lut}{iter_ms_p50}{223}{0}{2}
\resultdef{bird_C_bases-evhuber-lut}{iter_ms_p95}{325}{1}{2}
\resultdef{bird_C_bases-evhuber-lut}{lpips}{0.059}{0.002}{2}
\resultdef{bird_C_bases-evhuber-lut}{mask_lpips}{0.130}{0.005}{2}
\resultdef{bird_C_bases-evhuber-lut}{mask_psnr}{26.09}{0.30}{2}
\resultdef{bird_C_bases-evhuber-lut}{mask_ssim}{0.738}{0.004}{2}
\resultdef{bird_C_bases-evhuber-lut}{mid_lpips}{0.069}{0.003}{2}
\resultdef{bird_C_bases-evhuber-lut}{mid_mask_lpips}{0.160}{0.006}{2}
\resultdef{bird_C_bases-evhuber-lut}{mid_mask_psnr}{24.90}{0.23}{2}
\resultdef{bird_C_bases-evhuber-lut}{mid_mask_ssim}{0.717}{0.000}{2}
\resultdef{bird_C_bases-evhuber-lut}{mid_psnr}{31.82}{0.21}{2}
\resultdef{bird_C_bases-evhuber-lut}{mid_ssim}{0.892}{0.002}{2}
\resultdef{bird_C_bases-evhuber-lut}{n_dynamic}{37234}{5288}{2}
\resultdef{bird_C_bases-evhuber-lut}{n_static}{74041}{16191}{2}
\resultdef{bird_C_bases-evhuber-lut}{psnr}{32.81}{0.25}{2}
\resultdef{bird_C_bases-evhuber-lut}{ssim}{0.897}{0.002}{2}
\resultdef{bird_C_bases-evhuber-lut}{train_minutes}{109}{0}{2}
\resultdef{bird_C_bases-evhuber-lutC}{iter_ms_p50}{74}{1}{2}
\resultdef{bird_C_bases-evhuber-lutC}{iter_ms_p95}{90}{6}{2}
\resultdef{bird_C_bases-evhuber-lutC}{lpips}{0.058}{0.002}{2}
\resultdef{bird_C_bases-evhuber-lutC}{mask_lpips}{0.129}{0.000}{2}
\resultdef{bird_C_bases-evhuber-lutC}{mask_psnr}{26.18}{0.15}{2}
\resultdef{bird_C_bases-evhuber-lutC}{mask_ssim}{0.741}{0.002}{2}
\resultdef{bird_C_bases-evhuber-lutC}{mid_lpips}{0.068}{0.002}{2}
\resultdef{bird_C_bases-evhuber-lutC}{mid_mask_lpips}{0.157}{0.002}{2}
\resultdef{bird_C_bases-evhuber-lutC}{mid_mask_psnr}{25.07}{0.23}{2}
\resultdef{bird_C_bases-evhuber-lutC}{mid_mask_ssim}{0.721}{0.003}{2}
\resultdef{bird_C_bases-evhuber-lutC}{mid_psnr}{31.91}{0.11}{2}
\resultdef{bird_C_bases-evhuber-lutC}{mid_ssim}{0.893}{0.000}{2}
\resultdef{bird_C_bases-evhuber-lutC}{n_dynamic}{38314}{2469}{2}
\resultdef{bird_C_bases-evhuber-lutC}{n_static}{73970}{5466}{2}
\resultdef{bird_C_bases-evhuber-lutC}{psnr}{32.87}{0.03}{2}
\resultdef{bird_C_bases-evhuber-lutC}{ssim}{0.897}{0.000}{2}
\resultdef{bird_C_bases-evhuber-lutC}{train_minutes}{33}{0}{2}
\resultdef{bird_C_bases-evhuber-nasg}{iter_ms_p50}{100}{27}{3}
\resultdef{bird_C_bases-evhuber-nasg}{iter_ms_p95}{123}{45}{3}
\resultdef{bird_C_bases-evhuber-nasg}{lpips}{0.062}{0.002}{3}
\resultdef{bird_C_bases-evhuber-nasg}{mask_lpips}{0.134}{0.005}{3}
\resultdef{bird_C_bases-evhuber-nasg}{mask_psnr}{25.98}{0.15}{3}
\resultdef{bird_C_bases-evhuber-nasg}{mask_ssim}{0.742}{0.002}{3}
\resultdef{bird_C_bases-evhuber-nasg}{mid_lpips}{0.072}{0.002}{3}
\resultdef{bird_C_bases-evhuber-nasg}{mid_mask_lpips}{0.163}{0.004}{3}
\resultdef{bird_C_bases-evhuber-nasg}{mid_mask_psnr}{24.71}{0.09}{3}
\resultdef{bird_C_bases-evhuber-nasg}{mid_mask_ssim}{0.724}{0.002}{3}
\resultdef{bird_C_bases-evhuber-nasg}{mid_psnr}{31.45}{0.10}{3}
\resultdef{bird_C_bases-evhuber-nasg}{mid_ssim}{0.891}{0.001}{3}
\resultdef{bird_C_bases-evhuber-nasg}{n_dynamic}{41043}{4437}{3}
\resultdef{bird_C_bases-evhuber-nasg}{n_static}{78230}{10058}{3}
\resultdef{bird_C_bases-evhuber-nasg}{psnr}{32.44}{0.13}{3}
\resultdef{bird_C_bases-evhuber-nasg}{ssim}{0.895}{0.001}{3}
\resultdef{bird_C_bases-evhuber-nasg}{train_minutes}{46}{15}{3}
\resultdef{bird_C_bases-evhuber-sh_local}{iter_ms_p50}{102}{26}{3}
\resultdef{bird_C_bases-evhuber-sh_local}{iter_ms_p95}{125}{43}{3}
\resultdef{bird_C_bases-evhuber-sh_local}{lpips}{0.061}{0.001}{3}
\resultdef{bird_C_bases-evhuber-sh_local}{mask_lpips}{0.134}{0.002}{3}
\resultdef{bird_C_bases-evhuber-sh_local}{mask_psnr}{26.11}{0.08}{3}
\resultdef{bird_C_bases-evhuber-sh_local}{mask_ssim}{0.744}{0.000}{3}
\resultdef{bird_C_bases-evhuber-sh_local}{mid_lpips}{0.071}{0.001}{3}
\resultdef{bird_C_bases-evhuber-sh_local}{mid_mask_lpips}{0.164}{0.002}{3}
\resultdef{bird_C_bases-evhuber-sh_local}{mid_mask_psnr}{24.83}{0.05}{3}
\resultdef{bird_C_bases-evhuber-sh_local}{mid_mask_ssim}{0.725}{0.002}{3}
\resultdef{bird_C_bases-evhuber-sh_local}{mid_psnr}{31.63}{0.05}{3}
\resultdef{bird_C_bases-evhuber-sh_local}{mid_ssim}{0.892}{0.000}{3}
\resultdef{bird_C_bases-evhuber-sh_local}{n_dynamic}{33804}{3763}{3}
\resultdef{bird_C_bases-evhuber-sh_local}{n_static}{78421}{4002}{3}
\resultdef{bird_C_bases-evhuber-sh_local}{psnr}{32.64}{0.04}{3}
\resultdef{bird_C_bases-evhuber-sh_local}{ssim}{0.896}{0.000}{3}
\resultdef{bird_C_bases-evhuber-sh_local}{train_minutes}{47}{14}{3}
\resultdef{bird_C_bases-evhuber-w100}{iter_ms_p50}{97}{26}{3}
\resultdef{bird_C_bases-evhuber-w100}{iter_ms_p95}{115}{31}{3}
\resultdef{bird_C_bases-evhuber-w100}{lpips}{0.060}{0.001}{3}
\resultdef{bird_C_bases-evhuber-w100}{mask_lpips}{0.133}{0.001}{3}
\resultdef{bird_C_bases-evhuber-w100}{mask_psnr}{26.13}{0.04}{3}
\resultdef{bird_C_bases-evhuber-w100}{mask_ssim}{0.744}{0.000}{3}
\resultdef{bird_C_bases-evhuber-w100}{mid_lpips}{0.069}{0.001}{3}
\resultdef{bird_C_bases-evhuber-w100}{mid_mask_lpips}{0.160}{0.002}{3}
\resultdef{bird_C_bases-evhuber-w100}{mid_mask_psnr}{25.11}{0.22}{3}
\resultdef{bird_C_bases-evhuber-w100}{mid_mask_ssim}{0.728}{0.001}{3}
\resultdef{bird_C_bases-evhuber-w100}{mid_psnr}{31.79}{0.13}{3}
\resultdef{bird_C_bases-evhuber-w100}{mid_ssim}{0.892}{0.001}{3}
\resultdef{bird_C_bases-evhuber-w100}{n_dynamic}{35948}{3385}{3}
\resultdef{bird_C_bases-evhuber-w100}{n_static}{72577}{7025}{3}
\resultdef{bird_C_bases-evhuber-w100}{psnr}{32.63}{0.04}{3}
\resultdef{bird_C_bases-evhuber-w100}{ssim}{0.896}{0.000}{3}
\resultdef{bird_C_bases-evhuber-w100}{train_minutes}{43}{11}{3}
\resultdef{bird_C_bases-evhuberanchor}{iter_ms_p50}{127}{69}{3}
\resultdef{bird_C_bases-evhuberanchor}{iter_ms_p95}{182}{137}{3}
\resultdef{bird_C_bases-evhuberanchor}{lpips}{0.061}{0.001}{3}
\resultdef{bird_C_bases-evhuberanchor}{mask_lpips}{0.135}{0.003}{3}
\resultdef{bird_C_bases-evhuberanchor}{mask_psnr}{26.06}{0.08}{3}
\resultdef{bird_C_bases-evhuberanchor}{mask_ssim}{0.743}{0.002}{3}
\resultdef{bird_C_bases-evhuberanchor}{mid_lpips}{0.072}{0.001}{3}
\resultdef{bird_C_bases-evhuberanchor}{mid_mask_lpips}{0.164}{0.004}{3}
\resultdef{bird_C_bases-evhuberanchor}{mid_mask_psnr}{24.84}{0.05}{3}
\resultdef{bird_C_bases-evhuberanchor}{mid_mask_ssim}{0.724}{0.003}{3}
\resultdef{bird_C_bases-evhuberanchor}{mid_psnr}{31.60}{0.04}{3}
\resultdef{bird_C_bases-evhuberanchor}{mid_ssim}{0.892}{0.001}{3}
\resultdef{bird_C_bases-evhuberanchor}{n_dynamic}{38626}{3607}{3}
\resultdef{bird_C_bases-evhuberanchor}{n_static}{76609}{5419}{3}
\resultdef{bird_C_bases-evhuberanchor}{psnr}{32.55}{0.05}{3}
\resultdef{bird_C_bases-evhuberanchor}{ssim}{0.896}{0.001}{3}
\resultdef{bird_C_bases-evhuberanchor}{train_minutes}{57}{32}{3}
\resultdef{bird_C_bases-evhuberanchor-cgrad}{iter_ms_p50}{89}{3}{3}
\resultdef{bird_C_bases-evhuberanchor-cgrad}{iter_ms_p95}{103}{3}{3}
\resultdef{bird_C_bases-evhuberanchor-cgrad}{lpips}{0.059}{0.001}{3}
\resultdef{bird_C_bases-evhuberanchor-cgrad}{mask_lpips}{0.131}{0.004}{3}
\resultdef{bird_C_bases-evhuberanchor-cgrad}{mask_psnr}{26.27}{0.12}{3}
\resultdef{bird_C_bases-evhuberanchor-cgrad}{mask_ssim}{0.747}{0.003}{3}
\resultdef{bird_C_bases-evhuberanchor-cgrad}{mid_lpips}{0.069}{0.001}{3}
\resultdef{bird_C_bases-evhuberanchor-cgrad}{mid_mask_lpips}{0.159}{0.002}{3}
\resultdef{bird_C_bases-evhuberanchor-cgrad}{mid_mask_psnr}{25.14}{0.12}{3}
\resultdef{bird_C_bases-evhuberanchor-cgrad}{mid_mask_ssim}{0.730}{0.003}{3}
\resultdef{bird_C_bases-evhuberanchor-cgrad}{mid_psnr}{31.99}{0.02}{3}
\resultdef{bird_C_bases-evhuberanchor-cgrad}{mid_ssim}{0.894}{0.000}{3}
\resultdef{bird_C_bases-evhuberanchor-cgrad}{n_dynamic}{38395}{4959}{3}
\resultdef{bird_C_bases-evhuberanchor-cgrad}{n_static}{83242}{17166}{3}
\resultdef{bird_C_bases-evhuberanchor-cgrad}{psnr}{32.90}{0.08}{3}
\resultdef{bird_C_bases-evhuberanchor-cgrad}{ssim}{0.898}{0.000}{3}
\resultdef{bird_C_bases-evhuberanchor-cgrad}{train_minutes}{39}{1}{3}
\resultdef{bird_C_bases-evhuberanchor-cgrad-bidir}{iter_ms_p50}{90}{2}{3}
\resultdef{bird_C_bases-evhuberanchor-cgrad-bidir}{iter_ms_p95}{105}{2}{3}
\resultdef{bird_C_bases-evhuberanchor-cgrad-bidir}{lpips}{0.059}{0.001}{3}
\resultdef{bird_C_bases-evhuberanchor-cgrad-bidir}{mask_lpips}{0.133}{0.002}{3}
\resultdef{bird_C_bases-evhuberanchor-cgrad-bidir}{mask_psnr}{26.26}{0.04}{3}
\resultdef{bird_C_bases-evhuberanchor-cgrad-bidir}{mask_ssim}{0.745}{0.001}{3}
\resultdef{bird_C_bases-evhuberanchor-cgrad-bidir}{mid_lpips}{0.070}{0.000}{3}
\resultdef{bird_C_bases-evhuberanchor-cgrad-bidir}{mid_mask_lpips}{0.163}{0.001}{3}
\resultdef{bird_C_bases-evhuberanchor-cgrad-bidir}{mid_mask_psnr}{25.13}{0.13}{3}
\resultdef{bird_C_bases-evhuberanchor-cgrad-bidir}{mid_mask_ssim}{0.727}{0.002}{3}
\resultdef{bird_C_bases-evhuberanchor-cgrad-bidir}{mid_psnr}{31.90}{0.08}{3}
\resultdef{bird_C_bases-evhuberanchor-cgrad-bidir}{mid_ssim}{0.893}{0.000}{3}
\resultdef{bird_C_bases-evhuberanchor-cgrad-bidir}{n_dynamic}{36491}{8750}{3}
\resultdef{bird_C_bases-evhuberanchor-cgrad-bidir}{n_static}{80734}{15357}{3}
\resultdef{bird_C_bases-evhuberanchor-cgrad-bidir}{psnr}{32.83}{0.03}{3}
\resultdef{bird_C_bases-evhuberanchor-cgrad-bidir}{ssim}{0.897}{0.000}{3}
\resultdef{bird_C_bases-evhuberanchor-cgrad-bidir}{train_minutes}{40}{1}{3}
\resultdef{bird_C_bases-evhuberanchor-drop10}{fid_chain}{0.68}{}{1}
\resultdef{bird_C_bases-evhuberanchor-drop10}{fid_r2}{0.16}{}{1}
\resultdef{bird_C_bases-evhuberanchor-drop10}{fid_sign}{0.921}{}{1}
\resultdef{bird_C_bases-evhuberanchor-drop10}{fwl}{1.008}{0.007}{3}
\resultdef{bird_C_bases-evhuberanchor-drop10}{fwl_obj}{1.023}{0.010}{3}
\resultdef{bird_C_bases-evhuberanchor-drop10}{iter_ms_p50}{82}{6}{3}
\resultdef{bird_C_bases-evhuberanchor-drop10}{iter_ms_p95}{98}{9}{3}
\resultdef{bird_C_bases-evhuberanchor-drop10}{lpips}{0.073}{0.001}{3}
\resultdef{bird_C_bases-evhuberanchor-drop10}{mask_lpips}{0.169}{0.002}{3}
\resultdef{bird_C_bases-evhuberanchor-drop10}{mask_psnr}{24.25}{0.01}{3}
\resultdef{bird_C_bases-evhuberanchor-drop10}{mask_ssim}{0.720}{0.001}{3}
\resultdef{bird_C_bases-evhuberanchor-drop10}{mid_lpips}{0.085}{0.002}{3}
\resultdef{bird_C_bases-evhuberanchor-drop10}{mid_mask_lpips}{0.203}{0.003}{3}
\resultdef{bird_C_bases-evhuberanchor-drop10}{mid_mask_psnr}{22.92}{0.04}{3}
\resultdef{bird_C_bases-evhuberanchor-drop10}{mid_mask_ssim}{0.703}{0.001}{3}
\resultdef{bird_C_bases-evhuberanchor-drop10}{mid_psnr}{30.00}{0.08}{3}
\resultdef{bird_C_bases-evhuberanchor-drop10}{mid_ssim}{0.887}{0.001}{3}
\resultdef{bird_C_bases-evhuberanchor-drop10}{n_dynamic}{35501}{8958}{3}
\resultdef{bird_C_bases-evhuberanchor-drop10}{n_static}{90930}{10108}{3}
\resultdef{bird_C_bases-evhuberanchor-drop10}{psnr}{31.06}{0.07}{3}
\resultdef{bird_C_bases-evhuberanchor-drop10}{ssim}{0.891}{0.001}{3}
\resultdef{bird_C_bases-evhuberanchor-drop10}{tides_auc_g2s}{0.523}{0.005}{3}
\resultdef{bird_C_bases-evhuberanchor-drop10}{tides_auc_s2g}{0.886}{0.001}{3}
\resultdef{bird_C_bases-evhuberanchor-drop10}{tides_f1}{0.572}{0.001}{3}
\resultdef{bird_C_bases-evhuberanchor-drop10}{tides_f1_off}{0.558}{0.005}{3}
\resultdef{bird_C_bases-evhuberanchor-drop10}{tides_f1_on}{0.586}{0.008}{3}
\resultdef{bird_C_bases-evhuberanchor-drop10}{tides_lnn}{0.391}{0.006}{3}
\resultdef{bird_C_bases-evhuberanchor-drop10}{tides_ratio}{0.46}{0.00}{3}
\resultdef{bird_C_bases-evhuberanchor-drop10}{train_minutes}{37}{3}{3}
\resultdef{bird_C_bases-evtangent}{iter_ms_p50}{389}{}{1}
\resultdef{bird_C_bases-evtangent}{iter_ms_p95}{576}{}{1}
\resultdef{bird_C_bases-evtangent}{lpips}{0.064}{}{1}
\resultdef{bird_C_bases-evtangent}{mask_lpips}{0.135}{}{1}
\resultdef{bird_C_bases-evtangent}{mask_psnr}{25.98}{}{1}
\resultdef{bird_C_bases-evtangent}{mask_ssim}{0.749}{}{1}
\resultdef{bird_C_bases-evtangent}{mid_lpips}{0.073}{}{1}
\resultdef{bird_C_bases-evtangent}{mid_mask_lpips}{0.160}{}{1}
\resultdef{bird_C_bases-evtangent}{mid_mask_psnr}{24.72}{}{1}
\resultdef{bird_C_bases-evtangent}{mid_mask_ssim}{0.730}{}{1}
\resultdef{bird_C_bases-evtangent}{mid_psnr}{31.26}{}{1}
\resultdef{bird_C_bases-evtangent}{mid_ssim}{0.890}{}{1}
\resultdef{bird_C_bases-evtangent}{n_dynamic}{52034}{}{1}
\resultdef{bird_C_bases-evtangent}{n_static}{73364}{}{1}
\resultdef{bird_C_bases-evtangent}{psnr}{32.25}{}{1}
\resultdef{bird_C_bases-evtangent}{ssim}{0.894}{}{1}
\resultdef{bird_C_bases-evtangent}{train_minutes}{186}{}{1}
\resultdef{bird_C_bases-evtides-lutC}{iter_ms_p50}{77}{}{1}
\resultdef{bird_C_bases-evtides-lutC}{iter_ms_p95}{90}{}{1}
\resultdef{bird_C_bases-evtides-lutC}{lpips}{0.063}{}{1}
\resultdef{bird_C_bases-evtides-lutC}{mask_lpips}{0.133}{}{1}
\resultdef{bird_C_bases-evtides-lutC}{mask_psnr}{26.12}{}{1}
\resultdef{bird_C_bases-evtides-lutC}{mask_ssim}{0.744}{}{1}
\resultdef{bird_C_bases-evtides-lutC}{mid_lpips}{0.072}{}{1}
\resultdef{bird_C_bases-evtides-lutC}{mid_mask_lpips}{0.157}{}{1}
\resultdef{bird_C_bases-evtides-lutC}{mid_mask_psnr}{24.94}{}{1}
\resultdef{bird_C_bases-evtides-lutC}{mid_mask_ssim}{0.724}{}{1}
\resultdef{bird_C_bases-evtides-lutC}{mid_psnr}{31.64}{}{1}
\resultdef{bird_C_bases-evtides-lutC}{mid_ssim}{0.891}{}{1}
\resultdef{bird_C_bases-evtides-lutC}{n_dynamic}{45170}{}{1}
\resultdef{bird_C_bases-evtides-lutC}{n_static}{69133}{}{1}
\resultdef{bird_C_bases-evtides-lutC}{psnr}{32.53}{}{1}
\resultdef{bird_C_bases-evtides-lutC}{ssim}{0.895}{}{1}
\resultdef{bird_C_bases-evtides-lutC}{train_minutes}{35}{}{1}
\resultdef{bird_C_bases-evtime-drop10}{iter_ms_p50}{97}{4}{3}
\resultdef{bird_C_bases-evtime-drop10}{iter_ms_p95}{111}{5}{3}
\resultdef{bird_C_bases-evtime-drop10}{lpips}{0.073}{0.000}{3}
\resultdef{bird_C_bases-evtime-drop10}{mask_lpips}{0.155}{0.001}{3}
\resultdef{bird_C_bases-evtime-drop10}{mask_psnr}{25.01}{0.12}{3}
\resultdef{bird_C_bases-evtime-drop10}{mask_ssim}{0.733}{0.001}{3}
\resultdef{bird_C_bases-evtime-drop10}{mid_lpips}{0.080}{0.001}{3}
\resultdef{bird_C_bases-evtime-drop10}{mid_mask_lpips}{0.180}{0.002}{3}
\resultdef{bird_C_bases-evtime-drop10}{mid_mask_psnr}{23.76}{0.02}{3}
\resultdef{bird_C_bases-evtime-drop10}{mid_mask_ssim}{0.714}{0.002}{3}
\resultdef{bird_C_bases-evtime-drop10}{mid_psnr}{30.55}{0.04}{3}
\resultdef{bird_C_bases-evtime-drop10}{mid_ssim}{0.888}{0.000}{3}
\resultdef{bird_C_bases-evtime-drop10}{n_dynamic}{37190}{2816}{3}
\resultdef{bird_C_bases-evtime-drop10}{n_static}{88393}{19805}{3}
\resultdef{bird_C_bases-evtime-drop10}{psnr}{31.49}{0.06}{3}
\resultdef{bird_C_bases-evtime-drop10}{ssim}{0.892}{0.000}{3}
\resultdef{bird_C_bases-evtime-drop10}{train_minutes}{43}{2}{3}
\resultdef{bird_C_bases-evtime-smoke}{iter_ms_p50}{16}{}{1}
\resultdef{bird_C_bases-evtime-smoke}{iter_ms_p95}{19}{}{1}
\resultdef{bird_C_bases-evtime-smoke}{lpips}{0.127}{}{1}
\resultdef{bird_C_bases-evtime-smoke}{mask_lpips}{0.306}{}{1}
\resultdef{bird_C_bases-evtime-smoke}{mask_psnr}{21.44}{}{1}
\resultdef{bird_C_bases-evtime-smoke}{mask_ssim}{0.721}{}{1}
\resultdef{bird_C_bases-evtime-smoke}{mid_lpips}{0.137}{}{1}
\resultdef{bird_C_bases-evtime-smoke}{mid_mask_lpips}{0.327}{}{1}
\resultdef{bird_C_bases-evtime-smoke}{mid_mask_psnr}{20.19}{}{1}
\resultdef{bird_C_bases-evtime-smoke}{mid_mask_ssim}{0.708}{}{1}
\resultdef{bird_C_bases-evtime-smoke}{mid_psnr}{26.63}{}{1}
\resultdef{bird_C_bases-evtime-smoke}{mid_ssim}{0.879}{}{1}
\resultdef{bird_C_bases-evtime-smoke}{n_dynamic}{12709}{}{1}
\resultdef{bird_C_bases-evtime-smoke}{n_static}{32183}{}{1}
\resultdef{bird_C_bases-evtime-smoke}{psnr}{27.81}{}{1}
\resultdef{bird_C_bases-evtime-smoke}{ssim}{0.883}{}{1}
\resultdef{bird_C_bases-evtime-smoke}{train_minutes}{1}{}{1}
\resultdef{bird_C_bases-evtime-smoke2}{iter_ms_p50}{83}{}{1}
\resultdef{bird_C_bases-evtime-smoke2}{iter_ms_p95}{112}{}{1}
\resultdef{bird_C_bases-evtime-smoke2}{lpips}{0.123}{}{1}
\resultdef{bird_C_bases-evtime-smoke2}{mask_lpips}{0.293}{}{1}
\resultdef{bird_C_bases-evtime-smoke2}{mask_psnr}{23.40}{}{1}
\resultdef{bird_C_bases-evtime-smoke2}{mask_ssim}{0.739}{}{1}
\resultdef{bird_C_bases-evtime-smoke2}{mid_lpips}{0.128}{}{1}
\resultdef{bird_C_bases-evtime-smoke2}{mid_mask_lpips}{0.310}{}{1}
\resultdef{bird_C_bases-evtime-smoke2}{mid_mask_psnr}{22.42}{}{1}
\resultdef{bird_C_bases-evtime-smoke2}{mid_mask_ssim}{0.727}{}{1}
\resultdef{bird_C_bases-evtime-smoke2}{mid_psnr}{28.47}{}{1}
\resultdef{bird_C_bases-evtime-smoke2}{mid_ssim}{0.878}{}{1}
\resultdef{bird_C_bases-evtime-smoke2}{n_dynamic}{16965}{}{1}
\resultdef{bird_C_bases-evtime-smoke2}{n_static}{39090}{}{1}
\resultdef{bird_C_bases-evtime-smoke2}{psnr}{29.09}{}{1}
\resultdef{bird_C_bases-evtime-smoke2}{ssim}{0.880}{}{1}
\resultdef{bird_C_bases-evtime-smoke2}{train_minutes}{4}{}{1}
\resultdef{bird_C_bases-evtimetan-drop10}{iter_ms_p50}{292}{2}{3}
\resultdef{bird_C_bases-evtimetan-drop10}{iter_ms_p95}{329}{5}{3}
\resultdef{bird_C_bases-evtimetan-drop10}{lpips}{0.074}{0.002}{3}
\resultdef{bird_C_bases-evtimetan-drop10}{mask_lpips}{0.158}{0.004}{3}
\resultdef{bird_C_bases-evtimetan-drop10}{mask_psnr}{24.89}{0.13}{3}
\resultdef{bird_C_bases-evtimetan-drop10}{mask_ssim}{0.729}{0.001}{3}
\resultdef{bird_C_bases-evtimetan-drop10}{mid_lpips}{0.083}{0.003}{3}
\resultdef{bird_C_bases-evtimetan-drop10}{mid_mask_lpips}{0.183}{0.005}{3}
\resultdef{bird_C_bases-evtimetan-drop10}{mid_mask_psnr}{23.62}{0.10}{3}
\resultdef{bird_C_bases-evtimetan-drop10}{mid_mask_ssim}{0.709}{0.002}{3}
\resultdef{bird_C_bases-evtimetan-drop10}{mid_psnr}{30.40}{0.10}{3}
\resultdef{bird_C_bases-evtimetan-drop10}{mid_ssim}{0.886}{0.000}{3}
\resultdef{bird_C_bases-evtimetan-drop10}{n_dynamic}{39147}{10167}{3}
\resultdef{bird_C_bases-evtimetan-drop10}{n_static}{86931}{9677}{3}
\resultdef{bird_C_bases-evtimetan-drop10}{psnr}{31.35}{0.07}{3}
\resultdef{bird_C_bases-evtimetan-drop10}{ssim}{0.890}{0.000}{3}
\resultdef{bird_C_bases-evtimetan-drop10}{train_minutes}{126}{1}{3}
\resultdef{bird_C_bases-evtimetan-smoke2}{iter_ms_p50}{192}{}{1}
\resultdef{bird_C_bases-evtimetan-smoke2}{iter_ms_p95}{274}{}{1}
\resultdef{bird_C_bases-evtimetan-smoke2}{lpips}{0.137}{}{1}
\resultdef{bird_C_bases-evtimetan-smoke2}{mask_lpips}{0.320}{}{1}
\resultdef{bird_C_bases-evtimetan-smoke2}{mask_psnr}{22.90}{}{1}
\resultdef{bird_C_bases-evtimetan-smoke2}{mask_ssim}{0.734}{}{1}
\resultdef{bird_C_bases-evtimetan-smoke2}{mid_lpips}{0.140}{}{1}
\resultdef{bird_C_bases-evtimetan-smoke2}{mid_mask_lpips}{0.334}{}{1}
\resultdef{bird_C_bases-evtimetan-smoke2}{mid_mask_psnr}{22.18}{}{1}
\resultdef{bird_C_bases-evtimetan-smoke2}{mid_mask_ssim}{0.727}{}{1}
\resultdef{bird_C_bases-evtimetan-smoke2}{mid_psnr}{27.91}{}{1}
\resultdef{bird_C_bases-evtimetan-smoke2}{mid_ssim}{0.874}{}{1}
\resultdef{bird_C_bases-evtimetan-smoke2}{n_dynamic}{13816}{}{1}
\resultdef{bird_C_bases-evtimetan-smoke2}{n_static}{33942}{}{1}
\resultdef{bird_C_bases-evtimetan-smoke2}{psnr}{28.34}{}{1}
\resultdef{bird_C_bases-evtimetan-smoke2}{ssim}{0.875}{}{1}
\resultdef{bird_C_bases-evtimetan-smoke2}{train_minutes}{6}{}{1}
\resultdef{bird_C_bases-nasg}{iter_ms_p50}{22}{0}{3}
\resultdef{bird_C_bases-nasg}{iter_ms_p95}{25}{0}{3}
\resultdef{bird_C_bases-nasg}{lpips}{0.091}{0.001}{3}
\resultdef{bird_C_bases-nasg}{mask_lpips}{0.193}{0.004}{3}
\resultdef{bird_C_bases-nasg}{mask_psnr}{21.25}{0.11}{3}
\resultdef{bird_C_bases-nasg}{mask_ssim}{0.677}{0.001}{3}
\resultdef{bird_C_bases-nasg}{mid_lpips}{0.114}{0.003}{3}
\resultdef{bird_C_bases-nasg}{mid_mask_lpips}{0.240}{0.004}{3}
\resultdef{bird_C_bases-nasg}{mid_mask_psnr}{19.78}{0.14}{3}
\resultdef{bird_C_bases-nasg}{mid_mask_ssim}{0.657}{0.004}{3}
\resultdef{bird_C_bases-nasg}{mid_psnr}{26.21}{0.29}{3}
\resultdef{bird_C_bases-nasg}{mid_ssim}{0.873}{0.002}{3}
\resultdef{bird_C_bases-nasg}{n_dynamic}{39777}{15801}{3}
\resultdef{bird_C_bases-nasg}{n_static}{85589}{11466}{3}
\resultdef{bird_C_bases-nasg}{psnr}{27.93}{0.21}{3}
\resultdef{bird_C_bases-nasg}{ssim}{0.882}{0.001}{3}
\resultdef{bird_C_bases-nasg}{train_minutes}{11}{0}{3}
\resultdef{bird_C_bases-sh_local}{iter_ms_p50}{24}{1}{3}
\resultdef{bird_C_bases-sh_local}{iter_ms_p95}{27}{1}{3}
\resultdef{bird_C_bases-sh_local}{lpips}{0.094}{0.004}{3}
\resultdef{bird_C_bases-sh_local}{mask_lpips}{0.204}{0.008}{3}
\resultdef{bird_C_bases-sh_local}{mask_psnr}{21.04}{0.27}{3}
\resultdef{bird_C_bases-sh_local}{mask_ssim}{0.673}{0.001}{3}
\resultdef{bird_C_bases-sh_local}{mid_lpips}{0.118}{0.004}{3}
\resultdef{bird_C_bases-sh_local}{mid_mask_lpips}{0.252}{0.007}{3}
\resultdef{bird_C_bases-sh_local}{mid_mask_psnr}{19.57}{0.26}{3}
\resultdef{bird_C_bases-sh_local}{mid_mask_ssim}{0.655}{0.001}{3}
\resultdef{bird_C_bases-sh_local}{mid_psnr}{25.96}{0.46}{3}
\resultdef{bird_C_bases-sh_local}{mid_ssim}{0.871}{0.002}{3}
\resultdef{bird_C_bases-sh_local}{n_dynamic}{36967}{2820}{3}
\resultdef{bird_C_bases-sh_local}{n_static}{78785}{10161}{3}
\resultdef{bird_C_bases-sh_local}{psnr}{27.63}{0.48}{3}
\resultdef{bird_C_bases-sh_local}{ssim}{0.881}{0.002}{3}
\resultdef{bird_C_bases-sh_local}{train_minutes}{12}{0}{3}
\resultdef{bird_C_dddm}{iter_ms_p50}{25}{9}{3}
\resultdef{bird_C_dddm}{iter_ms_p95}{34}{20}{3}
\resultdef{bird_C_dddm}{lpips}{0.094}{0.003}{3}
\resultdef{bird_C_dddm}{mask_lpips}{0.205}{0.002}{3}
\resultdef{bird_C_dddm}{mask_psnr}{21.12}{0.06}{3}
\resultdef{bird_C_dddm}{mask_ssim}{0.661}{0.001}{3}
\resultdef{bird_C_dddm}{mid_lpips}{0.118}{0.004}{3}
\resultdef{bird_C_dddm}{mid_mask_lpips}{0.255}{0.004}{3}
\resultdef{bird_C_dddm}{mid_mask_psnr}{19.68}{0.04}{3}
\resultdef{bird_C_dddm}{mid_mask_ssim}{0.639}{0.002}{3}
\resultdef{bird_C_dddm}{mid_psnr}{25.80}{0.31}{3}
\resultdef{bird_C_dddm}{mid_ssim}{0.867}{0.002}{3}
\resultdef{bird_C_dddm}{n_dynamic}{44249}{9328}{3}
\resultdef{bird_C_dddm}{n_static}{92750}{12884}{3}
\resultdef{bird_C_dddm}{psnr}{27.58}{0.21}{3}
\resultdef{bird_C_dddm}{ssim}{0.877}{0.001}{3}
\resultdef{bird_C_dddm}{train_minutes}{13}{5}{3}
\resultdef{bird_C_mlp}{iter_ms_p50}{32}{4}{3}
\resultdef{bird_C_mlp}{iter_ms_p95}{41}{12}{3}
\resultdef{bird_C_mlp}{lpips}{0.126}{0.004}{3}
\resultdef{bird_C_mlp}{mask_lpips}{0.251}{0.004}{3}
\resultdef{bird_C_mlp}{mask_psnr}{19.56}{0.12}{3}
\resultdef{bird_C_mlp}{mask_ssim}{0.645}{0.008}{3}
\resultdef{bird_C_mlp}{mid_lpips}{0.153}{0.004}{3}
\resultdef{bird_C_mlp}{mid_mask_lpips}{0.293}{0.002}{3}
\resultdef{bird_C_mlp}{mid_mask_psnr}{18.46}{0.11}{3}
\resultdef{bird_C_mlp}{mid_mask_ssim}{0.632}{0.007}{3}
\resultdef{bird_C_mlp}{mid_psnr}{23.42}{0.18}{3}
\resultdef{bird_C_mlp}{mid_ssim}{0.853}{0.002}{3}
\resultdef{bird_C_mlp}{n_dynamic}{19061}{17547}{3}
\resultdef{bird_C_mlp}{n_static}{154721}{16474}{3}
\resultdef{bird_C_mlp}{psnr}{25.04}{0.12}{3}
\resultdef{bird_C_mlp}{ssim}{0.865}{0.002}{3}
\resultdef{bird_C_mlp}{train_minutes}{16}{3}{3}
\resultdef{bird_C_mlp-alldyn}{iter_ms_p50}{51}{9}{3}
\resultdef{bird_C_mlp-alldyn}{iter_ms_p95}{70}{32}{3}
\resultdef{bird_C_mlp-alldyn}{lpips}{0.102}{0.003}{3}
\resultdef{bird_C_mlp-alldyn}{mask_lpips}{0.223}{0.007}{3}
\resultdef{bird_C_mlp-alldyn}{mask_psnr}{20.67}{0.16}{3}
\resultdef{bird_C_mlp-alldyn}{mask_ssim}{0.667}{0.002}{3}
\resultdef{bird_C_mlp-alldyn}{mid_lpips}{0.122}{0.003}{3}
\resultdef{bird_C_mlp-alldyn}{mid_mask_lpips}{0.263}{0.004}{3}
\resultdef{bird_C_mlp-alldyn}{mid_mask_psnr}{19.47}{0.04}{3}
\resultdef{bird_C_mlp-alldyn}{mid_mask_ssim}{0.651}{0.001}{3}
\resultdef{bird_C_mlp-alldyn}{mid_psnr}{25.70}{0.22}{3}
\resultdef{bird_C_mlp-alldyn}{mid_ssim}{0.869}{0.002}{3}
\resultdef{bird_C_mlp-alldyn}{n_dynamic}{119070}{6030}{3}
\resultdef{bird_C_mlp-alldyn}{n_static}{1}{0}{3}
\resultdef{bird_C_mlp-alldyn}{psnr}{27.12}{0.24}{3}
\resultdef{bird_C_mlp-alldyn}{ssim}{0.877}{0.002}{3}
\resultdef{bird_C_mlp-alldyn}{train_minutes}{25}{7}{3}
\resultdef{bird_C_stg32}{iter_ms_p50}{33}{17}{3}
\resultdef{bird_C_stg32}{iter_ms_p95}{51}{42}{3}
\resultdef{bird_C_stg32}{lpips}{0.074}{0.005}{3}
\resultdef{bird_C_stg32}{mask_lpips}{0.175}{0.007}{3}
\resultdef{bird_C_stg32}{mask_psnr}{21.67}{0.17}{3}
\resultdef{bird_C_stg32}{mask_ssim}{0.673}{0.001}{3}
\resultdef{bird_C_stg32}{mid_lpips}{0.093}{0.005}{3}
\resultdef{bird_C_stg32}{mid_mask_lpips}{0.222}{0.005}{3}
\resultdef{bird_C_stg32}{mid_mask_psnr}{20.31}{0.10}{3}
\resultdef{bird_C_stg32}{mid_mask_ssim}{0.650}{0.003}{3}
\resultdef{bird_C_stg32}{mid_psnr}{27.40}{0.44}{3}
\resultdef{bird_C_stg32}{mid_ssim}{0.878}{0.002}{3}
\resultdef{bird_C_stg32}{n_dynamic}{183011}{15092}{3}
\resultdef{bird_C_stg32}{n_static}{61762}{11004}{3}
\resultdef{bird_C_stg32}{psnr}{28.91}{0.33}{3}
\resultdef{bird_C_stg32}{ssim}{0.886}{0.002}{3}
\resultdef{bird_C_stg32}{train_minutes}{17}{10}{3}
\resultdef{bird_C_stg32-evanchor}{iter_ms_p50}{74}{34}{3}
\resultdef{bird_C_stg32-evanchor}{iter_ms_p95}{119}{89}{3}
\resultdef{bird_C_stg32-evanchor}{lpips}{0.066}{0.001}{3}
\resultdef{bird_C_stg32-evanchor}{mask_lpips}{0.148}{0.002}{3}
\resultdef{bird_C_stg32-evanchor}{mask_psnr}{25.37}{0.07}{3}
\resultdef{bird_C_stg32-evanchor}{mask_ssim}{0.751}{0.002}{3}
\resultdef{bird_C_stg32-evanchor}{mid_lpips}{0.073}{0.000}{3}
\resultdef{bird_C_stg32-evanchor}{mid_mask_lpips}{0.175}{0.001}{3}
\resultdef{bird_C_stg32-evanchor}{mid_mask_psnr}{24.53}{0.17}{3}
\resultdef{bird_C_stg32-evanchor}{mid_mask_ssim}{0.741}{0.003}{3}
\resultdef{bird_C_stg32-evanchor}{mid_psnr}{31.48}{0.09}{3}
\resultdef{bird_C_stg32-evanchor}{mid_ssim}{0.895}{0.000}{3}
\resultdef{bird_C_stg32-evanchor}{n_dynamic}{189747}{12581}{3}
\resultdef{bird_C_stg32-evanchor}{n_static}{75932}{9264}{3}
\resultdef{bird_C_stg32-evanchor}{psnr}{32.08}{0.05}{3}
\resultdef{bird_C_stg32-evanchor}{ssim}{0.897}{0.000}{3}
\resultdef{bird_C_stg32-evanchor}{train_minutes}{37}{21}{3}
\resultdef{bird_C_stg32-evchain}{iter_ms_p50}{149}{94}{3}
\resultdef{bird_C_stg32-evchain}{iter_ms_p95}{214}{178}{3}
\resultdef{bird_C_stg32-evchain}{lpips}{0.059}{0.001}{3}
\resultdef{bird_C_stg32-evchain}{mask_lpips}{0.134}{0.002}{3}
\resultdef{bird_C_stg32-evchain}{mask_psnr}{25.37}{0.08}{3}
\resultdef{bird_C_stg32-evchain}{mask_ssim}{0.747}{0.001}{3}
\resultdef{bird_C_stg32-evchain}{mid_lpips}{0.066}{0.001}{3}
\resultdef{bird_C_stg32-evchain}{mid_mask_lpips}{0.159}{0.001}{3}
\resultdef{bird_C_stg32-evchain}{mid_mask_psnr}{24.50}{0.09}{3}
\resultdef{bird_C_stg32-evchain}{mid_mask_ssim}{0.736}{0.001}{3}
\resultdef{bird_C_stg32-evchain}{mid_psnr}{31.73}{0.05}{3}
\resultdef{bird_C_stg32-evchain}{mid_ssim}{0.896}{0.000}{3}
\resultdef{bird_C_stg32-evchain}{n_dynamic}{163113}{1613}{3}
\resultdef{bird_C_stg32-evchain}{n_static}{64884}{7429}{3}
\resultdef{bird_C_stg32-evchain}{psnr}{32.41}{0.06}{3}
\resultdef{bird_C_stg32-evchain}{ssim}{0.898}{0.000}{3}
\resultdef{bird_C_stg32-evchain}{train_minutes}{69}{47}{3}
\resultdef{bird_C_stg32-evhuber}{iter_ms_p50}{103}{4}{3}
\resultdef{bird_C_stg32-evhuber}{iter_ms_p95}{121}{8}{3}
\resultdef{bird_C_stg32-evhuber}{lpips}{0.054}{0.001}{3}
\resultdef{bird_C_stg32-evhuber}{mask_lpips}{0.128}{0.001}{3}
\resultdef{bird_C_stg32-evhuber}{mask_psnr}{25.20}{0.03}{3}
\resultdef{bird_C_stg32-evhuber}{mask_ssim}{0.740}{0.002}{3}
\resultdef{bird_C_stg32-evhuber}{mid_lpips}{0.063}{0.001}{3}
\resultdef{bird_C_stg32-evhuber}{mid_mask_lpips}{0.160}{0.001}{3}
\resultdef{bird_C_stg32-evhuber}{mid_mask_psnr}{24.35}{0.13}{3}
\resultdef{bird_C_stg32-evhuber}{mid_mask_ssim}{0.730}{0.003}{3}
\resultdef{bird_C_stg32-evhuber}{mid_psnr}{31.80}{0.08}{3}
\resultdef{bird_C_stg32-evhuber}{mid_ssim}{0.897}{0.000}{3}
\resultdef{bird_C_stg32-evhuber}{n_dynamic}{185405}{2067}{3}
\resultdef{bird_C_stg32-evhuber}{n_static}{55140}{2718}{3}
\resultdef{bird_C_stg32-evhuber}{psnr}{32.50}{0.03}{3}
\resultdef{bird_C_stg32-evhuber}{ssim}{0.899}{0.000}{3}
\resultdef{bird_C_stg32-evhuber}{train_minutes}{46}{2}{3}
\resultdef{bird_D_bases}{iter_ms_p50}{34}{5}{3}
\resultdef{bird_D_bases}{iter_ms_p95}{74}{15}{3}
\resultdef{bird_D_bases}{lpips}{0.169}{0.005}{3}
\resultdef{bird_D_bases}{mask_lpips}{0.296}{0.006}{3}
\resultdef{bird_D_bases}{mask_psnr}{18.30}{0.14}{3}
\resultdef{bird_D_bases}{mask_ssim}{0.608}{0.004}{3}
\resultdef{bird_D_bases}{mid_lpips}{0.215}{0.006}{3}
\resultdef{bird_D_bases}{mid_mask_lpips}{0.349}{0.003}{3}
\resultdef{bird_D_bases}{mid_mask_psnr}{17.46}{0.23}{3}
\resultdef{bird_D_bases}{mid_mask_ssim}{0.610}{0.006}{3}
\resultdef{bird_D_bases}{mid_psnr}{20.76}{0.23}{3}
\resultdef{bird_D_bases}{mid_ssim}{0.812}{0.004}{3}
\resultdef{bird_D_bases}{n_dynamic}{52261}{2386}{3}
\resultdef{bird_D_bases}{n_static}{125288}{5860}{3}
\resultdef{bird_D_bases}{psnr}{22.75}{0.28}{3}
\resultdef{bird_D_bases}{ssim}{0.833}{0.002}{3}
\resultdef{bird_D_bases}{train_minutes}{19}{3}{3}
\resultdef{bird_D_bases-evchain}{iter_ms_p50}{229}{27}{3}
\resultdef{bird_D_bases-evchain}{iter_ms_p95}{339}{89}{3}
\resultdef{bird_D_bases-evchain}{lpips}{0.090}{0.001}{3}
\resultdef{bird_D_bases-evchain}{mask_lpips}{0.188}{0.002}{3}
\resultdef{bird_D_bases-evchain}{mask_psnr}{23.68}{0.08}{3}
\resultdef{bird_D_bases-evchain}{mask_ssim}{0.704}{0.000}{3}
\resultdef{bird_D_bases-evchain}{mid_lpips}{0.104}{0.001}{3}
\resultdef{bird_D_bases-evchain}{mid_mask_lpips}{0.213}{0.004}{3}
\resultdef{bird_D_bases-evchain}{mid_mask_psnr}{23.39}{0.26}{3}
\resultdef{bird_D_bases-evchain}{mid_mask_ssim}{0.712}{0.004}{3}
\resultdef{bird_D_bases-evchain}{mid_psnr}{29.32}{0.11}{3}
\resultdef{bird_D_bases-evchain}{mid_ssim}{0.872}{0.001}{3}
\resultdef{bird_D_bases-evchain}{n_dynamic}{50543}{4500}{3}
\resultdef{bird_D_bases-evchain}{n_static}{107840}{12564}{3}
\resultdef{bird_D_bases-evchain}{psnr}{30.01}{0.10}{3}
\resultdef{bird_D_bases-evchain}{ssim}{0.876}{0.001}{3}
\resultdef{bird_D_bases-evchain}{train_minutes}{108}{16}{3}
\resultdef{bird_D_bases-evhuber}{iter_ms_p50}{226}{26}{3}
\resultdef{bird_D_bases-evhuber}{iter_ms_p95}{329}{73}{3}
\resultdef{bird_D_bases-evhuber}{lpips}{0.091}{0.002}{3}
\resultdef{bird_D_bases-evhuber}{mask_lpips}{0.193}{0.004}{3}
\resultdef{bird_D_bases-evhuber}{mask_psnr}{23.88}{0.21}{3}
\resultdef{bird_D_bases-evhuber}{mask_ssim}{0.698}{0.003}{3}
\resultdef{bird_D_bases-evhuber}{mid_lpips}{0.107}{0.002}{3}
\resultdef{bird_D_bases-evhuber}{mid_mask_lpips}{0.219}{0.003}{3}
\resultdef{bird_D_bases-evhuber}{mid_mask_psnr}{23.72}{0.05}{3}
\resultdef{bird_D_bases-evhuber}{mid_mask_ssim}{0.707}{0.002}{3}
\resultdef{bird_D_bases-evhuber}{mid_psnr}{29.59}{0.02}{3}
\resultdef{bird_D_bases-evhuber}{mid_ssim}{0.871}{0.001}{3}
\resultdef{bird_D_bases-evhuber}{n_dynamic}{51364}{7471}{3}
\resultdef{bird_D_bases-evhuber}{n_static}{105709}{1497}{3}
\resultdef{bird_D_bases-evhuber}{psnr}{30.14}{0.14}{3}
\resultdef{bird_D_bases-evhuber}{ssim}{0.875}{0.001}{3}
\resultdef{bird_D_bases-evhuber}{train_minutes}{105}{14}{3}
\resultdef{camfix/bird_C_camfix_TAca90}{iter_ms_p50}{166}{}{1}
\resultdef{camfix/bird_C_camfix_TAca90}{iter_ms_p95}{200}{}{1}
\resultdef{camfix/bird_C_camfix_TAca90}{lpips}{0.058}{}{1}
\resultdef{camfix/bird_C_camfix_TAca90}{mask_lpips}{0.123}{}{1}
\resultdef{camfix/bird_C_camfix_TAca90}{mask_psnr}{25.97}{}{1}
\resultdef{camfix/bird_C_camfix_TAca90}{mask_ssim}{0.741}{}{1}
\resultdef{camfix/bird_C_camfix_TAca90}{mid_lpips}{0.067}{}{1}
\resultdef{camfix/bird_C_camfix_TAca90}{mid_mask_lpips}{0.147}{}{1}
\resultdef{camfix/bird_C_camfix_TAca90}{mid_mask_psnr}{24.69}{}{1}
\resultdef{camfix/bird_C_camfix_TAca90}{mid_mask_ssim}{0.718}{}{1}
\resultdef{camfix/bird_C_camfix_TAca90}{mid_psnr}{31.71}{}{1}
\resultdef{camfix/bird_C_camfix_TAca90}{mid_ssim}{0.893}{}{1}
\resultdef{camfix/bird_C_camfix_TAca90}{n_dynamic}{49870}{}{1}
\resultdef{camfix/bird_C_camfix_TAca90}{n_static}{79055}{}{1}
\resultdef{camfix/bird_C_camfix_TAca90}{psnr}{32.75}{}{1}
\resultdef{camfix/bird_C_camfix_TAca90}{sensor_c_neg}{0.105}{}{1}
\resultdef{camfix/bird_C_camfix_TAca90}{sensor_c_pos}{0.102}{}{1}
\resultdef{camfix/bird_C_camfix_TAca90}{sensor_warp_max_dev}{0.251}{}{1}
\resultdef{camfix/bird_C_camfix_TAca90}{ssim}{0.898}{}{1}
\resultdef{camfix/bird_C_camfix_TAca90}{train_minutes}{73}{}{1}
\resultdef{camfix/bird_C_camfix_TEk}{iter_ms_p50}{225}{}{1}
\resultdef{camfix/bird_C_camfix_TEk}{iter_ms_p95}{275}{}{1}
\resultdef{camfix/bird_C_camfix_TEk}{lpips}{0.059}{}{1}
\resultdef{camfix/bird_C_camfix_TEk}{mask_lpips}{0.126}{}{1}
\resultdef{camfix/bird_C_camfix_TEk}{mask_psnr}{25.74}{}{1}
\resultdef{camfix/bird_C_camfix_TEk}{mask_ssim}{0.738}{}{1}
\resultdef{camfix/bird_C_camfix_TEk}{mid_lpips}{0.067}{}{1}
\resultdef{camfix/bird_C_camfix_TEk}{mid_mask_lpips}{0.151}{}{1}
\resultdef{camfix/bird_C_camfix_TEk}{mid_mask_psnr}{24.36}{}{1}
\resultdef{camfix/bird_C_camfix_TEk}{mid_mask_ssim}{0.715}{}{1}
\resultdef{camfix/bird_C_camfix_TEk}{mid_psnr}{31.54}{}{1}
\resultdef{camfix/bird_C_camfix_TEk}{mid_ssim}{0.893}{}{1}
\resultdef{camfix/bird_C_camfix_TEk}{n_dynamic}{53459}{}{1}
\resultdef{camfix/bird_C_camfix_TEk}{n_static}{71248}{}{1}
\resultdef{camfix/bird_C_camfix_TEk}{psnr}{32.63}{}{1}
\resultdef{camfix/bird_C_camfix_TEk}{sensor_c_neg}{0.104}{}{1}
\resultdef{camfix/bird_C_camfix_TEk}{sensor_c_pos}{0.102}{}{1}
\resultdef{camfix/bird_C_camfix_TEk}{sensor_warp_max_dev}{0.254}{}{1}
\resultdef{camfix/bird_C_camfix_TEk}{ssim}{0.898}{}{1}
\resultdef{camfix/bird_C_camfix_TEk}{train_minutes}{99}{}{1}
\resultdef{camfix/bird_C_camfix_ctrl}{iter_ms_p50}{194}{33}{2}
\resultdef{camfix/bird_C_camfix_ctrl}{iter_ms_p95}{235}{37}{2}
\resultdef{camfix/bird_C_camfix_ctrl}{lpips}{0.057}{0.001}{2}
\resultdef{camfix/bird_C_camfix_ctrl}{mask_lpips}{0.123}{0.002}{2}
\resultdef{camfix/bird_C_camfix_ctrl}{mask_psnr}{25.96}{0.01}{2}
\resultdef{camfix/bird_C_camfix_ctrl}{mask_ssim}{0.740}{0.001}{2}
\resultdef{camfix/bird_C_camfix_ctrl}{mid_lpips}{0.066}{0.001}{2}
\resultdef{camfix/bird_C_camfix_ctrl}{mid_mask_lpips}{0.149}{0.003}{2}
\resultdef{camfix/bird_C_camfix_ctrl}{mid_mask_psnr}{24.50}{0.10}{2}
\resultdef{camfix/bird_C_camfix_ctrl}{mid_mask_ssim}{0.715}{0.003}{2}
\resultdef{camfix/bird_C_camfix_ctrl}{mid_psnr}{31.64}{0.06}{2}
\resultdef{camfix/bird_C_camfix_ctrl}{mid_ssim}{0.893}{0.000}{2}
\resultdef{camfix/bird_C_camfix_ctrl}{n_dynamic}{43043}{7757}{2}
\resultdef{camfix/bird_C_camfix_ctrl}{n_static}{68788}{6150}{2}
\resultdef{camfix/bird_C_camfix_ctrl}{psnr}{32.74}{0.01}{2}
\resultdef{camfix/bird_C_camfix_ctrl}{sensor_c_neg}{0.104}{0.000}{2}
\resultdef{camfix/bird_C_camfix_ctrl}{sensor_c_pos}{0.102}{0.000}{2}
\resultdef{camfix/bird_C_camfix_ctrl}{sensor_warp_max_dev}{0.253}{0.001}{2}
\resultdef{camfix/bird_C_camfix_ctrl}{ssim}{0.898}{0.000}{2}
\resultdef{camfix/bird_C_camfix_ctrl}{train_minutes}{86}{14}{2}
\resultdef{camfix/bird_C_camfix_ctrlF}{iter_ms_p50}{222}{}{1}
\resultdef{camfix/bird_C_camfix_ctrlF}{iter_ms_p95}{268}{}{1}
\resultdef{camfix/bird_C_camfix_ctrlF}{lpips}{0.057}{}{1}
\resultdef{camfix/bird_C_camfix_ctrlF}{mask_lpips}{0.121}{}{1}
\resultdef{camfix/bird_C_camfix_ctrlF}{mask_psnr}{25.91}{}{1}
\resultdef{camfix/bird_C_camfix_ctrlF}{mask_ssim}{0.741}{}{1}
\resultdef{camfix/bird_C_camfix_ctrlF}{mid_lpips}{0.066}{}{1}
\resultdef{camfix/bird_C_camfix_ctrlF}{mid_mask_lpips}{0.148}{}{1}
\resultdef{camfix/bird_C_camfix_ctrlF}{mid_mask_psnr}{24.47}{}{1}
\resultdef{camfix/bird_C_camfix_ctrlF}{mid_mask_ssim}{0.715}{}{1}
\resultdef{camfix/bird_C_camfix_ctrlF}{mid_psnr}{31.64}{}{1}
\resultdef{camfix/bird_C_camfix_ctrlF}{mid_ssim}{0.894}{}{1}
\resultdef{camfix/bird_C_camfix_ctrlF}{n_dynamic}{43051}{}{1}
\resultdef{camfix/bird_C_camfix_ctrlF}{n_static}{88780}{}{1}
\resultdef{camfix/bird_C_camfix_ctrlF}{psnr}{32.71}{}{1}
\resultdef{camfix/bird_C_camfix_ctrlF}{sensor_c_neg}{0.104}{}{1}
\resultdef{camfix/bird_C_camfix_ctrlF}{sensor_c_pos}{0.103}{}{1}
\resultdef{camfix/bird_C_camfix_ctrlF}{sensor_warp_max_dev}{0.254}{}{1}
\resultdef{camfix/bird_C_camfix_ctrlF}{ssim}{0.898}{}{1}
\resultdef{camfix/bird_C_camfix_ctrlF}{train_minutes}{98}{}{1}
\resultdef{camfix/bird_C_camfix_orbS}{iter_ms_p50}{224}{3}{2}
\resultdef{camfix/bird_C_camfix_orbS}{iter_ms_p95}{271}{7}{2}
\resultdef{camfix/bird_C_camfix_orbS}{lpips}{0.055}{0.002}{2}
\resultdef{camfix/bird_C_camfix_orbS}{mask_lpips}{0.120}{0.002}{2}
\resultdef{camfix/bird_C_camfix_orbS}{mask_psnr}{26.22}{0.08}{2}
\resultdef{camfix/bird_C_camfix_orbS}{mask_ssim}{0.746}{0.002}{2}
\resultdef{camfix/bird_C_camfix_orbS}{mid_lpips}{0.064}{0.001}{2}
\resultdef{camfix/bird_C_camfix_orbS}{mid_mask_lpips}{0.146}{0.001}{2}
\resultdef{camfix/bird_C_camfix_orbS}{mid_mask_psnr}{24.99}{0.01}{2}
\resultdef{camfix/bird_C_camfix_orbS}{mid_mask_ssim}{0.727}{0.000}{2}
\resultdef{camfix/bird_C_camfix_orbS}{mid_psnr}{32.18}{0.03}{2}
\resultdef{camfix/bird_C_camfix_orbS}{mid_ssim}{0.897}{0.000}{2}
\resultdef{camfix/bird_C_camfix_orbS}{n_dynamic}{56336}{19552}{2}
\resultdef{camfix/bird_C_camfix_orbS}{n_static}{57872}{5874}{2}
\resultdef{camfix/bird_C_camfix_orbS}{psnr}{33.11}{0.08}{2}
\resultdef{camfix/bird_C_camfix_orbS}{sensor_c_neg}{0.105}{0.000}{2}
\resultdef{camfix/bird_C_camfix_orbS}{sensor_c_pos}{0.103}{0.000}{2}
\resultdef{camfix/bird_C_camfix_orbS}{sensor_warp_max_dev}{0.249}{0.000}{2}
\resultdef{camfix/bird_C_camfix_orbS}{ssim}{0.900}{0.000}{2}
\resultdef{camfix/bird_C_camfix_orbS}{train_minutes}{98}{2}{2}
\resultdef{camfix/bird_D_camfix_TAca90}{iter_ms_p50}{219}{}{1}
\resultdef{camfix/bird_D_camfix_TAca90}{iter_ms_p95}{265}{}{1}
\resultdef{camfix/bird_D_camfix_TAca90}{lpips}{0.097}{}{1}
\resultdef{camfix/bird_D_camfix_TAca90}{mask_lpips}{0.198}{}{1}
\resultdef{camfix/bird_D_camfix_TAca90}{mask_psnr}{23.28}{}{1}
\resultdef{camfix/bird_D_camfix_TAca90}{mask_ssim}{0.677}{}{1}
\resultdef{camfix/bird_D_camfix_TAca90}{mid_lpips}{0.116}{}{1}
\resultdef{camfix/bird_D_camfix_TAca90}{mid_mask_lpips}{0.229}{}{1}
\resultdef{camfix/bird_D_camfix_TAca90}{mid_mask_psnr}{23.23}{}{1}
\resultdef{camfix/bird_D_camfix_TAca90}{mid_mask_ssim}{0.683}{}{1}
\resultdef{camfix/bird_D_camfix_TAca90}{mid_psnr}{29.16}{}{1}
\resultdef{camfix/bird_D_camfix_TAca90}{mid_ssim}{0.866}{}{1}
\resultdef{camfix/bird_D_camfix_TAca90}{n_dynamic}{52475}{}{1}
\resultdef{camfix/bird_D_camfix_TAca90}{n_static}{113102}{}{1}
\resultdef{camfix/bird_D_camfix_TAca90}{psnr}{29.81}{}{1}
\resultdef{camfix/bird_D_camfix_TAca90}{sensor_c_neg}{0.097}{}{1}
\resultdef{camfix/bird_D_camfix_TAca90}{sensor_c_pos}{0.096}{}{1}
\resultdef{camfix/bird_D_camfix_TAca90}{sensor_warp_max_dev}{0.294}{}{1}
\resultdef{camfix/bird_D_camfix_TAca90}{ssim}{0.873}{}{1}
\resultdef{camfix/bird_D_camfix_TAca90}{train_minutes}{96}{}{1}
\resultdef{camfix/bird_D_camfix_TE}{iter_ms_p50}{227}{}{1}
\resultdef{camfix/bird_D_camfix_TE}{iter_ms_p95}{282}{}{1}
\resultdef{camfix/bird_D_camfix_TE}{lpips}{0.090}{}{1}
\resultdef{camfix/bird_D_camfix_TE}{mask_lpips}{0.192}{}{1}
\resultdef{camfix/bird_D_camfix_TE}{mask_psnr}{23.34}{}{1}
\resultdef{camfix/bird_D_camfix_TE}{mask_ssim}{0.682}{}{1}
\resultdef{camfix/bird_D_camfix_TE}{mid_lpips}{0.115}{}{1}
\resultdef{camfix/bird_D_camfix_TE}{mid_mask_lpips}{0.228}{}{1}
\resultdef{camfix/bird_D_camfix_TE}{mid_mask_psnr}{22.99}{}{1}
\resultdef{camfix/bird_D_camfix_TE}{mid_mask_ssim}{0.685}{}{1}
\resultdef{camfix/bird_D_camfix_TE}{mid_psnr}{29.03}{}{1}
\resultdef{camfix/bird_D_camfix_TE}{mid_ssim}{0.867}{}{1}
\resultdef{camfix/bird_D_camfix_TE}{n_dynamic}{68601}{}{1}
\resultdef{camfix/bird_D_camfix_TE}{n_static}{88156}{}{1}
\resultdef{camfix/bird_D_camfix_TE}{psnr}{30.08}{}{1}
\resultdef{camfix/bird_D_camfix_TE}{sensor_c_neg}{0.097}{}{1}
\resultdef{camfix/bird_D_camfix_TE}{sensor_c_pos}{0.095}{}{1}
\resultdef{camfix/bird_D_camfix_TE}{sensor_warp_max_dev}{0.295}{}{1}
\resultdef{camfix/bird_D_camfix_TE}{ssim}{0.875}{}{1}
\resultdef{camfix/bird_D_camfix_TE}{train_minutes}{103}{}{1}
\resultdef{camfix/bird_D_camfix_ctrl}{iter_ms_p50}{188}{34}{2}
\resultdef{camfix/bird_D_camfix_ctrl}{iter_ms_p95}{236}{53}{2}
\resultdef{camfix/bird_D_camfix_ctrl}{lpips}{0.095}{0.000}{2}
\resultdef{camfix/bird_D_camfix_ctrl}{mask_lpips}{0.197}{0.002}{2}
\resultdef{camfix/bird_D_camfix_ctrl}{mask_psnr}{23.16}{0.03}{2}
\resultdef{camfix/bird_D_camfix_ctrl}{mask_ssim}{0.676}{0.001}{2}
\resultdef{camfix/bird_D_camfix_ctrl}{mid_lpips}{0.114}{0.000}{2}
\resultdef{camfix/bird_D_camfix_ctrl}{mid_mask_lpips}{0.227}{0.006}{2}
\resultdef{camfix/bird_D_camfix_ctrl}{mid_mask_psnr}{23.15}{0.01}{2}
\resultdef{camfix/bird_D_camfix_ctrl}{mid_mask_ssim}{0.686}{0.000}{2}
\resultdef{camfix/bird_D_camfix_ctrl}{mid_psnr}{29.14}{0.05}{2}
\resultdef{camfix/bird_D_camfix_ctrl}{mid_ssim}{0.866}{0.000}{2}
\resultdef{camfix/bird_D_camfix_ctrl}{n_dynamic}{57614}{7118}{2}
\resultdef{camfix/bird_D_camfix_ctrl}{n_static}{101394}{5312}{2}
\resultdef{camfix/bird_D_camfix_ctrl}{psnr}{29.78}{0.00}{2}
\resultdef{camfix/bird_D_camfix_ctrl}{sensor_c_neg}{0.097}{0.000}{2}
\resultdef{camfix/bird_D_camfix_ctrl}{sensor_c_pos}{0.096}{0.000}{2}
\resultdef{camfix/bird_D_camfix_ctrl}{sensor_warp_max_dev}{0.296}{0.004}{2}
\resultdef{camfix/bird_D_camfix_ctrl}{ssim}{0.872}{0.000}{2}
\resultdef{camfix/bird_D_camfix_ctrl}{train_minutes}{84}{16}{2}
\resultdef{camfix/bird_D_camfix_ctrlF}{iter_ms_p50}{165}{}{1}
\resultdef{camfix/bird_D_camfix_ctrlF}{iter_ms_p95}{199}{}{1}
\resultdef{camfix/bird_D_camfix_ctrlF}{lpips}{0.096}{}{1}
\resultdef{camfix/bird_D_camfix_ctrlF}{mask_lpips}{0.197}{}{1}
\resultdef{camfix/bird_D_camfix_ctrlF}{mask_psnr}{23.35}{}{1}
\resultdef{camfix/bird_D_camfix_ctrlF}{mask_ssim}{0.676}{}{1}
\resultdef{camfix/bird_D_camfix_ctrlF}{mid_lpips}{0.115}{}{1}
\resultdef{camfix/bird_D_camfix_ctrlF}{mid_mask_lpips}{0.225}{}{1}
\resultdef{camfix/bird_D_camfix_ctrlF}{mid_mask_psnr}{23.34}{}{1}
\resultdef{camfix/bird_D_camfix_ctrlF}{mid_mask_ssim}{0.682}{}{1}
\resultdef{camfix/bird_D_camfix_ctrlF}{mid_psnr}{29.14}{}{1}
\resultdef{camfix/bird_D_camfix_ctrlF}{mid_ssim}{0.864}{}{1}
\resultdef{camfix/bird_D_camfix_ctrlF}{n_dynamic}{57223}{}{1}
\resultdef{camfix/bird_D_camfix_ctrlF}{n_static}{107162}{}{1}
\resultdef{camfix/bird_D_camfix_ctrlF}{psnr}{29.84}{}{1}
\resultdef{camfix/bird_D_camfix_ctrlF}{sensor_c_neg}{0.097}{}{1}
\resultdef{camfix/bird_D_camfix_ctrlF}{sensor_c_pos}{0.096}{}{1}
\resultdef{camfix/bird_D_camfix_ctrlF}{sensor_warp_max_dev}{0.293}{}{1}
\resultdef{camfix/bird_D_camfix_ctrlF}{ssim}{0.872}{}{1}
\resultdef{camfix/bird_D_camfix_ctrlF}{train_minutes}{72}{}{1}
\resultdef{camfix/bird_D_camfix_orbS}{iter_ms_p50}{220}{1}{2}
\resultdef{camfix/bird_D_camfix_orbS}{iter_ms_p95}{265}{1}{2}
\resultdef{camfix/bird_D_camfix_orbS}{lpips}{0.094}{0.000}{2}
\resultdef{camfix/bird_D_camfix_orbS}{mask_lpips}{0.195}{0.002}{2}
\resultdef{camfix/bird_D_camfix_orbS}{mask_psnr}{23.39}{0.02}{2}
\resultdef{camfix/bird_D_camfix_orbS}{mask_ssim}{0.683}{0.002}{2}
\resultdef{camfix/bird_D_camfix_orbS}{mid_lpips}{0.110}{0.002}{2}
\resultdef{camfix/bird_D_camfix_orbS}{mid_mask_lpips}{0.220}{0.006}{2}
\resultdef{camfix/bird_D_camfix_orbS}{mid_mask_psnr}{23.39}{0.02}{2}
\resultdef{camfix/bird_D_camfix_orbS}{mid_mask_ssim}{0.691}{0.000}{2}
\resultdef{camfix/bird_D_camfix_orbS}{mid_psnr}{29.51}{0.03}{2}
\resultdef{camfix/bird_D_camfix_orbS}{mid_ssim}{0.869}{0.000}{2}
\resultdef{camfix/bird_D_camfix_orbS}{n_dynamic}{57974}{4349}{2}
\resultdef{camfix/bird_D_camfix_orbS}{n_static}{107346}{17670}{2}
\resultdef{camfix/bird_D_camfix_orbS}{psnr}{30.06}{0.01}{2}
\resultdef{camfix/bird_D_camfix_orbS}{sensor_c_neg}{0.098}{0.000}{2}
\resultdef{camfix/bird_D_camfix_orbS}{sensor_c_pos}{0.097}{0.000}{2}
\resultdef{camfix/bird_D_camfix_orbS}{sensor_warp_max_dev}{0.293}{0.005}{2}
\resultdef{camfix/bird_D_camfix_orbS}{ssim}{0.874}{0.000}{2}
\resultdef{camfix/bird_D_camfix_orbS}{train_minutes}{96}{0}{2}
\resultdef{camfix/excavator_C_camfix_ctrl}{iter_ms_p50}{293}{}{1}
\resultdef{camfix/excavator_C_camfix_ctrl}{iter_ms_p95}{340}{}{1}
\resultdef{camfix/excavator_C_camfix_ctrl}{lpips}{0.075}{}{1}
\resultdef{camfix/excavator_C_camfix_ctrl}{mask_lpips}{0.106}{}{1}
\resultdef{camfix/excavator_C_camfix_ctrl}{mask_psnr}{26.78}{}{1}
\resultdef{camfix/excavator_C_camfix_ctrl}{mask_ssim}{0.804}{}{1}
\resultdef{camfix/excavator_C_camfix_ctrl}{mid_lpips}{0.086}{}{1}
\resultdef{camfix/excavator_C_camfix_ctrl}{mid_mask_lpips}{0.123}{}{1}
\resultdef{camfix/excavator_C_camfix_ctrl}{mid_mask_psnr}{25.75}{}{1}
\resultdef{camfix/excavator_C_camfix_ctrl}{mid_mask_ssim}{0.784}{}{1}
\resultdef{camfix/excavator_C_camfix_ctrl}{mid_psnr}{31.04}{}{1}
\resultdef{camfix/excavator_C_camfix_ctrl}{mid_ssim}{0.910}{}{1}
\resultdef{camfix/excavator_C_camfix_ctrl}{n_dynamic}{39019}{}{1}
\resultdef{camfix/excavator_C_camfix_ctrl}{n_static}{42883}{}{1}
\resultdef{camfix/excavator_C_camfix_ctrl}{psnr}{31.94}{}{1}
\resultdef{camfix/excavator_C_camfix_ctrl}{sensor_c_neg}{0.130}{}{1}
\resultdef{camfix/excavator_C_camfix_ctrl}{sensor_c_pos}{0.125}{}{1}
\resultdef{camfix/excavator_C_camfix_ctrl}{sensor_warp_max_dev}{0.249}{}{1}
\resultdef{camfix/excavator_C_camfix_ctrl}{ssim}{0.917}{}{1}
\resultdef{camfix/excavator_C_camfix_ctrl}{train_minutes}{127}{}{1}
\resultdef{camfix/excavator_C_camfix_ctrlF}{iter_ms_p50}{288}{}{1}
\resultdef{camfix/excavator_C_camfix_ctrlF}{iter_ms_p95}{334}{}{1}
\resultdef{camfix/excavator_C_camfix_ctrlF}{lpips}{0.071}{}{1}
\resultdef{camfix/excavator_C_camfix_ctrlF}{mask_lpips}{0.099}{}{1}
\resultdef{camfix/excavator_C_camfix_ctrlF}{mask_psnr}{27.28}{}{1}
\resultdef{camfix/excavator_C_camfix_ctrlF}{mask_ssim}{0.814}{}{1}
\resultdef{camfix/excavator_C_camfix_ctrlF}{mid_lpips}{0.083}{}{1}
\resultdef{camfix/excavator_C_camfix_ctrlF}{mid_mask_lpips}{0.119}{}{1}
\resultdef{camfix/excavator_C_camfix_ctrlF}{mid_mask_psnr}{25.93}{}{1}
\resultdef{camfix/excavator_C_camfix_ctrlF}{mid_mask_ssim}{0.791}{}{1}
\resultdef{camfix/excavator_C_camfix_ctrlF}{mid_psnr}{31.20}{}{1}
\resultdef{camfix/excavator_C_camfix_ctrlF}{mid_ssim}{0.913}{}{1}
\resultdef{camfix/excavator_C_camfix_ctrlF}{n_dynamic}{36017}{}{1}
\resultdef{camfix/excavator_C_camfix_ctrlF}{n_static}{48652}{}{1}
\resultdef{camfix/excavator_C_camfix_ctrlF}{psnr}{32.39}{}{1}
\resultdef{camfix/excavator_C_camfix_ctrlF}{sensor_c_neg}{0.129}{}{1}
\resultdef{camfix/excavator_C_camfix_ctrlF}{sensor_c_pos}{0.125}{}{1}
\resultdef{camfix/excavator_C_camfix_ctrlF}{sensor_warp_max_dev}{0.251}{}{1}
\resultdef{camfix/excavator_C_camfix_ctrlF}{ssim}{0.920}{}{1}
\resultdef{camfix/excavator_C_camfix_ctrlF}{train_minutes}{125}{}{1}
\resultdef{camfix/excavator_C_camfix_orbS}{iter_ms_p50}{258}{37}{2}
\resultdef{camfix/excavator_C_camfix_orbS}{iter_ms_p95}{298}{45}{2}
\resultdef{camfix/excavator_C_camfix_orbS}{lpips}{0.074}{0.005}{2}
\resultdef{camfix/excavator_C_camfix_orbS}{mask_lpips}{0.104}{0.004}{2}
\resultdef{camfix/excavator_C_camfix_orbS}{mask_psnr}{27.17}{0.20}{2}
\resultdef{camfix/excavator_C_camfix_orbS}{mask_ssim}{0.812}{0.001}{2}
\resultdef{camfix/excavator_C_camfix_orbS}{mid_lpips}{0.087}{0.006}{2}
\resultdef{camfix/excavator_C_camfix_orbS}{mid_mask_lpips}{0.123}{0.001}{2}
\resultdef{camfix/excavator_C_camfix_orbS}{mid_mask_psnr}{25.98}{0.03}{2}
\resultdef{camfix/excavator_C_camfix_orbS}{mid_mask_ssim}{0.791}{0.003}{2}
\resultdef{camfix/excavator_C_camfix_orbS}{mid_psnr}{31.11}{0.18}{2}
\resultdef{camfix/excavator_C_camfix_orbS}{mid_ssim}{0.913}{0.001}{2}
\resultdef{camfix/excavator_C_camfix_orbS}{n_dynamic}{36697}{2711}{2}
\resultdef{camfix/excavator_C_camfix_orbS}{n_static}{49939}{3038}{2}
\resultdef{camfix/excavator_C_camfix_orbS}{psnr}{32.21}{0.32}{2}
\resultdef{camfix/excavator_C_camfix_orbS}{sensor_c_neg}{0.130}{0.000}{2}
\resultdef{camfix/excavator_C_camfix_orbS}{sensor_c_pos}{0.126}{0.000}{2}
\resultdef{camfix/excavator_C_camfix_orbS}{sensor_warp_max_dev}{0.251}{0.002}{2}
\resultdef{camfix/excavator_C_camfix_orbS}{ssim}{0.920}{0.002}{2}
\resultdef{camfix/excavator_C_camfix_orbS}{train_minutes}{112}{16}{2}
\resultdef{camfix/excavator_D_camfix_TAca90}{iter_ms_p50}{285}{}{1}
\resultdef{camfix/excavator_D_camfix_TAca90}{iter_ms_p95}{336}{}{1}
\resultdef{camfix/excavator_D_camfix_TAca90}{lpips}{0.110}{}{1}
\resultdef{camfix/excavator_D_camfix_TAca90}{mask_lpips}{0.151}{}{1}
\resultdef{camfix/excavator_D_camfix_TAca90}{mask_psnr}{24.31}{}{1}
\resultdef{camfix/excavator_D_camfix_TAca90}{mask_ssim}{0.761}{}{1}
\resultdef{camfix/excavator_D_camfix_TAca90}{mid_lpips}{0.136}{}{1}
\resultdef{camfix/excavator_D_camfix_TAca90}{mid_mask_lpips}{0.180}{}{1}
\resultdef{camfix/excavator_D_camfix_TAca90}{mid_mask_psnr}{23.19}{}{1}
\resultdef{camfix/excavator_D_camfix_TAca90}{mid_mask_ssim}{0.738}{}{1}
\resultdef{camfix/excavator_D_camfix_TAca90}{mid_psnr}{28.07}{}{1}
\resultdef{camfix/excavator_D_camfix_TAca90}{mid_ssim}{0.887}{}{1}
\resultdef{camfix/excavator_D_camfix_TAca90}{n_dynamic}{31612}{}{1}
\resultdef{camfix/excavator_D_camfix_TAca90}{n_static}{89953}{}{1}
\resultdef{camfix/excavator_D_camfix_TAca90}{psnr}{29.26}{}{1}
\resultdef{camfix/excavator_D_camfix_TAca90}{sensor_c_neg}{0.119}{}{1}
\resultdef{camfix/excavator_D_camfix_TAca90}{sensor_c_pos}{0.116}{}{1}
\resultdef{camfix/excavator_D_camfix_TAca90}{sensor_warp_max_dev}{0.284}{}{1}
\resultdef{camfix/excavator_D_camfix_TAca90}{ssim}{0.899}{}{1}
\resultdef{camfix/excavator_D_camfix_TAca90}{train_minutes}{124}{}{1}
\resultdef{camfix/excavator_D_camfix_TEk}{iter_ms_p50}{282}{}{1}
\resultdef{camfix/excavator_D_camfix_TEk}{iter_ms_p95}{327}{}{1}
\resultdef{camfix/excavator_D_camfix_TEk}{lpips}{0.109}{}{1}
\resultdef{camfix/excavator_D_camfix_TEk}{mask_lpips}{0.149}{}{1}
\resultdef{camfix/excavator_D_camfix_TEk}{mask_psnr}{24.41}{}{1}
\resultdef{camfix/excavator_D_camfix_TEk}{mask_ssim}{0.762}{}{1}
\resultdef{camfix/excavator_D_camfix_TEk}{mid_lpips}{0.140}{}{1}
\resultdef{camfix/excavator_D_camfix_TEk}{mid_mask_lpips}{0.187}{}{1}
\resultdef{camfix/excavator_D_camfix_TEk}{mid_mask_psnr}{23.09}{}{1}
\resultdef{camfix/excavator_D_camfix_TEk}{mid_mask_ssim}{0.738}{}{1}
\resultdef{camfix/excavator_D_camfix_TEk}{mid_psnr}{27.84}{}{1}
\resultdef{camfix/excavator_D_camfix_TEk}{mid_ssim}{0.885}{}{1}
\resultdef{camfix/excavator_D_camfix_TEk}{n_dynamic}{26687}{}{1}
\resultdef{camfix/excavator_D_camfix_TEk}{n_static}{74460}{}{1}
\resultdef{camfix/excavator_D_camfix_TEk}{psnr}{29.35}{}{1}
\resultdef{camfix/excavator_D_camfix_TEk}{sensor_c_neg}{0.120}{}{1}
\resultdef{camfix/excavator_D_camfix_TEk}{sensor_c_pos}{0.117}{}{1}
\resultdef{camfix/excavator_D_camfix_TEk}{sensor_warp_max_dev}{0.282}{}{1}
\resultdef{camfix/excavator_D_camfix_TEk}{ssim}{0.898}{}{1}
\resultdef{camfix/excavator_D_camfix_TEk}{train_minutes}{122}{}{1}
\resultdef{camfix/excavator_D_camfix_ctrl}{iter_ms_p50}{272}{19}{2}
\resultdef{camfix/excavator_D_camfix_ctrl}{iter_ms_p95}{315}{30}{2}
\resultdef{camfix/excavator_D_camfix_ctrl}{lpips}{0.103}{0.001}{2}
\resultdef{camfix/excavator_D_camfix_ctrl}{mask_lpips}{0.146}{0.004}{2}
\resultdef{camfix/excavator_D_camfix_ctrl}{mask_psnr}{24.45}{0.01}{2}
\resultdef{camfix/excavator_D_camfix_ctrl}{mask_ssim}{0.762}{0.001}{2}
\resultdef{camfix/excavator_D_camfix_ctrl}{mid_lpips}{0.126}{0.001}{2}
\resultdef{camfix/excavator_D_camfix_ctrl}{mid_mask_lpips}{0.176}{0.002}{2}
\resultdef{camfix/excavator_D_camfix_ctrl}{mid_mask_psnr}{23.26}{0.02}{2}
\resultdef{camfix/excavator_D_camfix_ctrl}{mid_mask_ssim}{0.739}{0.003}{2}
\resultdef{camfix/excavator_D_camfix_ctrl}{mid_psnr}{28.30}{0.01}{2}
\resultdef{camfix/excavator_D_camfix_ctrl}{mid_ssim}{0.889}{0.001}{2}
\resultdef{camfix/excavator_D_camfix_ctrl}{n_dynamic}{23608}{4284}{2}
\resultdef{camfix/excavator_D_camfix_ctrl}{n_static}{70822}{4130}{2}
\resultdef{camfix/excavator_D_camfix_ctrl}{psnr}{29.51}{0.10}{2}
\resultdef{camfix/excavator_D_camfix_ctrl}{sensor_c_neg}{0.120}{0.000}{2}
\resultdef{camfix/excavator_D_camfix_ctrl}{sensor_c_pos}{0.116}{0.000}{2}
\resultdef{camfix/excavator_D_camfix_ctrl}{sensor_warp_max_dev}{0.282}{0.001}{2}
\resultdef{camfix/excavator_D_camfix_ctrl}{ssim}{0.900}{0.000}{2}
\resultdef{camfix/excavator_D_camfix_ctrl}{train_minutes}{118}{10}{2}
\resultdef{camfix/excavator_D_camfix_ctrlF}{iter_ms_p50}{284}{}{1}
\resultdef{camfix/excavator_D_camfix_ctrlF}{iter_ms_p95}{330}{}{1}
\resultdef{camfix/excavator_D_camfix_ctrlF}{lpips}{0.103}{}{1}
\resultdef{camfix/excavator_D_camfix_ctrlF}{mask_lpips}{0.146}{}{1}
\resultdef{camfix/excavator_D_camfix_ctrlF}{mask_psnr}{24.65}{}{1}
\resultdef{camfix/excavator_D_camfix_ctrlF}{mask_ssim}{0.762}{}{1}
\resultdef{camfix/excavator_D_camfix_ctrlF}{mid_lpips}{0.131}{}{1}
\resultdef{camfix/excavator_D_camfix_ctrlF}{mid_mask_lpips}{0.184}{}{1}
\resultdef{camfix/excavator_D_camfix_ctrlF}{mid_mask_psnr}{23.19}{}{1}
\resultdef{camfix/excavator_D_camfix_ctrlF}{mid_mask_ssim}{0.735}{}{1}
\resultdef{camfix/excavator_D_camfix_ctrlF}{mid_psnr}{28.12}{}{1}
\resultdef{camfix/excavator_D_camfix_ctrlF}{mid_ssim}{0.886}{}{1}
\resultdef{camfix/excavator_D_camfix_ctrlF}{n_dynamic}{26466}{}{1}
\resultdef{camfix/excavator_D_camfix_ctrlF}{n_static}{65879}{}{1}
\resultdef{camfix/excavator_D_camfix_ctrlF}{psnr}{29.70}{}{1}
\resultdef{camfix/excavator_D_camfix_ctrlF}{sensor_c_neg}{0.121}{}{1}
\resultdef{camfix/excavator_D_camfix_ctrlF}{sensor_c_pos}{0.117}{}{1}
\resultdef{camfix/excavator_D_camfix_ctrlF}{sensor_warp_max_dev}{0.280}{}{1}
\resultdef{camfix/excavator_D_camfix_ctrlF}{ssim}{0.899}{}{1}
\resultdef{camfix/excavator_D_camfix_ctrlF}{train_minutes}{123}{}{1}
\resultdef{camfix/excavator_D_camfix_orbS}{iter_ms_p50}{281}{1}{2}
\resultdef{camfix/excavator_D_camfix_orbS}{iter_ms_p95}{327}{0}{2}
\resultdef{camfix/excavator_D_camfix_orbS}{lpips}{0.102}{0.005}{2}
\resultdef{camfix/excavator_D_camfix_orbS}{mask_lpips}{0.144}{0.006}{2}
\resultdef{camfix/excavator_D_camfix_orbS}{mask_psnr}{24.68}{0.16}{2}
\resultdef{camfix/excavator_D_camfix_orbS}{mask_ssim}{0.767}{0.004}{2}
\resultdef{camfix/excavator_D_camfix_orbS}{mid_lpips}{0.127}{0.006}{2}
\resultdef{camfix/excavator_D_camfix_orbS}{mid_mask_lpips}{0.176}{0.000}{2}
\resultdef{camfix/excavator_D_camfix_orbS}{mid_mask_psnr}{23.34}{0.22}{2}
\resultdef{camfix/excavator_D_camfix_orbS}{mid_mask_ssim}{0.744}{0.001}{2}
\resultdef{camfix/excavator_D_camfix_orbS}{mid_psnr}{28.39}{0.15}{2}
\resultdef{camfix/excavator_D_camfix_orbS}{mid_ssim}{0.891}{0.002}{2}
\resultdef{camfix/excavator_D_camfix_orbS}{n_dynamic}{24896}{1921}{2}
\resultdef{camfix/excavator_D_camfix_orbS}{n_static}{69028}{664}{2}
\resultdef{camfix/excavator_D_camfix_orbS}{psnr}{29.71}{0.34}{2}
\resultdef{camfix/excavator_D_camfix_orbS}{sensor_c_neg}{0.120}{0.000}{2}
\resultdef{camfix/excavator_D_camfix_orbS}{sensor_c_pos}{0.117}{0.000}{2}
\resultdef{camfix/excavator_D_camfix_orbS}{sensor_warp_max_dev}{0.282}{0.002}{2}
\resultdef{camfix/excavator_D_camfix_orbS}{ssim}{0.901}{0.002}{2}
\resultdef{camfix/excavator_D_camfix_orbS}{train_minutes}{122}{1}{2}
\resultdef{camfix/jeep_posefix_C_camfix_ctrl}{iter_ms_p50}{226}{}{1}
\resultdef{camfix/jeep_posefix_C_camfix_ctrl}{iter_ms_p95}{270}{}{1}
\resultdef{camfix/jeep_posefix_C_camfix_ctrl}{lpips}{0.047}{}{1}
\resultdef{camfix/jeep_posefix_C_camfix_ctrl}{mask_lpips}{0.093}{}{1}
\resultdef{camfix/jeep_posefix_C_camfix_ctrl}{mask_psnr}{26.23}{}{1}
\resultdef{camfix/jeep_posefix_C_camfix_ctrl}{mask_ssim}{0.754}{}{1}
\resultdef{camfix/jeep_posefix_C_camfix_ctrl}{mid_lpips}{0.051}{}{1}
\resultdef{camfix/jeep_posefix_C_camfix_ctrl}{mid_mask_lpips}{0.100}{}{1}
\resultdef{camfix/jeep_posefix_C_camfix_ctrl}{mid_mask_psnr}{25.64}{}{1}
\resultdef{camfix/jeep_posefix_C_camfix_ctrl}{mid_mask_ssim}{0.734}{}{1}
\resultdef{camfix/jeep_posefix_C_camfix_ctrl}{mid_psnr}{30.45}{}{1}
\resultdef{camfix/jeep_posefix_C_camfix_ctrl}{mid_ssim}{0.880}{}{1}
\resultdef{camfix/jeep_posefix_C_camfix_ctrl}{n_dynamic}{23588}{}{1}
\resultdef{camfix/jeep_posefix_C_camfix_ctrl}{n_static}{71149}{}{1}
\resultdef{camfix/jeep_posefix_C_camfix_ctrl}{psnr}{31.09}{}{1}
\resultdef{camfix/jeep_posefix_C_camfix_ctrl}{sensor_c_neg}{0.109}{}{1}
\resultdef{camfix/jeep_posefix_C_camfix_ctrl}{sensor_c_pos}{0.107}{}{1}
\resultdef{camfix/jeep_posefix_C_camfix_ctrl}{sensor_warp_max_dev}{0.258}{}{1}
\resultdef{camfix/jeep_posefix_C_camfix_ctrl}{ssim}{0.886}{}{1}
\resultdef{camfix/jeep_posefix_C_camfix_ctrl}{train_minutes}{100}{}{1}
\resultdef{camfix/jeep_posefix_C_camfix_ctrlF}{iter_ms_p50}{227}{}{1}
\resultdef{camfix/jeep_posefix_C_camfix_ctrlF}{iter_ms_p95}{270}{}{1}
\resultdef{camfix/jeep_posefix_C_camfix_ctrlF}{lpips}{0.048}{}{1}
\resultdef{camfix/jeep_posefix_C_camfix_ctrlF}{mask_lpips}{0.098}{}{1}
\resultdef{camfix/jeep_posefix_C_camfix_ctrlF}{mask_psnr}{26.12}{}{1}
\resultdef{camfix/jeep_posefix_C_camfix_ctrlF}{mask_ssim}{0.752}{}{1}
\resultdef{camfix/jeep_posefix_C_camfix_ctrlF}{mid_lpips}{0.051}{}{1}
\resultdef{camfix/jeep_posefix_C_camfix_ctrlF}{mid_mask_lpips}{0.104}{}{1}
\resultdef{camfix/jeep_posefix_C_camfix_ctrlF}{mid_mask_psnr}{25.58}{}{1}
\resultdef{camfix/jeep_posefix_C_camfix_ctrlF}{mid_mask_ssim}{0.734}{}{1}
\resultdef{camfix/jeep_posefix_C_camfix_ctrlF}{mid_psnr}{30.54}{}{1}
\resultdef{camfix/jeep_posefix_C_camfix_ctrlF}{mid_ssim}{0.880}{}{1}
\resultdef{camfix/jeep_posefix_C_camfix_ctrlF}{n_dynamic}{28139}{}{1}
\resultdef{camfix/jeep_posefix_C_camfix_ctrlF}{n_static}{85529}{}{1}
\resultdef{camfix/jeep_posefix_C_camfix_ctrlF}{psnr}{31.12}{}{1}
\resultdef{camfix/jeep_posefix_C_camfix_ctrlF}{sensor_c_neg}{0.107}{}{1}
\resultdef{camfix/jeep_posefix_C_camfix_ctrlF}{sensor_c_pos}{0.106}{}{1}
\resultdef{camfix/jeep_posefix_C_camfix_ctrlF}{sensor_warp_max_dev}{0.263}{}{1}
\resultdef{camfix/jeep_posefix_C_camfix_ctrlF}{ssim}{0.885}{}{1}
\resultdef{camfix/jeep_posefix_C_camfix_ctrlF}{train_minutes}{100}{}{1}
\resultdef{camfix/jeep_posefix_C_camfix_orbS}{iter_ms_p50}{228}{1}{2}
\resultdef{camfix/jeep_posefix_C_camfix_orbS}{iter_ms_p95}{272}{1}{2}
\resultdef{camfix/jeep_posefix_C_camfix_orbS}{lpips}{0.045}{0.001}{2}
\resultdef{camfix/jeep_posefix_C_camfix_orbS}{mask_lpips}{0.091}{0.002}{2}
\resultdef{camfix/jeep_posefix_C_camfix_orbS}{mask_psnr}{26.50}{0.11}{2}
\resultdef{camfix/jeep_posefix_C_camfix_orbS}{mask_ssim}{0.770}{0.002}{2}
\resultdef{camfix/jeep_posefix_C_camfix_orbS}{mid_lpips}{0.047}{0.000}{2}
\resultdef{camfix/jeep_posefix_C_camfix_orbS}{mid_mask_lpips}{0.098}{0.002}{2}
\resultdef{camfix/jeep_posefix_C_camfix_orbS}{mid_mask_psnr}{26.02}{0.03}{2}
\resultdef{camfix/jeep_posefix_C_camfix_orbS}{mid_mask_ssim}{0.756}{0.001}{2}
\resultdef{camfix/jeep_posefix_C_camfix_orbS}{mid_psnr}{31.31}{0.01}{2}
\resultdef{camfix/jeep_posefix_C_camfix_orbS}{mid_ssim}{0.888}{0.000}{2}
\resultdef{camfix/jeep_posefix_C_camfix_orbS}{n_dynamic}{29291}{7845}{2}
\resultdef{camfix/jeep_posefix_C_camfix_orbS}{n_static}{69146}{678}{2}
\resultdef{camfix/jeep_posefix_C_camfix_orbS}{psnr}{31.75}{0.05}{2}
\resultdef{camfix/jeep_posefix_C_camfix_orbS}{sensor_c_neg}{0.109}{0.001}{2}
\resultdef{camfix/jeep_posefix_C_camfix_orbS}{sensor_c_pos}{0.108}{0.001}{2}
\resultdef{camfix/jeep_posefix_C_camfix_orbS}{sensor_warp_max_dev}{0.255}{0.002}{2}
\resultdef{camfix/jeep_posefix_C_camfix_orbS}{ssim}{0.892}{0.000}{2}
\resultdef{camfix/jeep_posefix_C_camfix_orbS}{train_minutes}{100}{0}{2}
\resultdef{camfix/jeep_posefix_D_camfix_TEk}{iter_ms_p50}{232}{}{1}
\resultdef{camfix/jeep_posefix_D_camfix_TEk}{iter_ms_p95}{283}{}{1}
\resultdef{camfix/jeep_posefix_D_camfix_TEk}{lpips}{0.074}{}{1}
\resultdef{camfix/jeep_posefix_D_camfix_TEk}{mask_lpips}{0.153}{}{1}
\resultdef{camfix/jeep_posefix_D_camfix_TEk}{mask_psnr}{23.01}{}{1}
\resultdef{camfix/jeep_posefix_D_camfix_TEk}{mask_ssim}{0.640}{}{1}
\resultdef{camfix/jeep_posefix_D_camfix_TEk}{mid_lpips}{0.089}{}{1}
\resultdef{camfix/jeep_posefix_D_camfix_TEk}{mid_mask_lpips}{0.187}{}{1}
\resultdef{camfix/jeep_posefix_D_camfix_TEk}{mid_mask_psnr}{21.72}{}{1}
\resultdef{camfix/jeep_posefix_D_camfix_TEk}{mid_mask_ssim}{0.591}{}{1}
\resultdef{camfix/jeep_posefix_D_camfix_TEk}{mid_psnr}{27.00}{}{1}
\resultdef{camfix/jeep_posefix_D_camfix_TEk}{mid_ssim}{0.836}{}{1}
\resultdef{camfix/jeep_posefix_D_camfix_TEk}{n_dynamic}{29779}{}{1}
\resultdef{camfix/jeep_posefix_D_camfix_TEk}{n_static}{94177}{}{1}
\resultdef{camfix/jeep_posefix_D_camfix_TEk}{psnr}{28.32}{}{1}
\resultdef{camfix/jeep_posefix_D_camfix_TEk}{sensor_c_neg}{0.100}{}{1}
\resultdef{camfix/jeep_posefix_D_camfix_TEk}{sensor_c_pos}{0.099}{}{1}
\resultdef{camfix/jeep_posefix_D_camfix_TEk}{sensor_warp_max_dev}{0.292}{}{1}
\resultdef{camfix/jeep_posefix_D_camfix_TEk}{ssim}{0.852}{}{1}
\resultdef{camfix/jeep_posefix_D_camfix_TEk}{train_minutes}{105}{}{1}
\resultdef{camfix/jeep_posefix_D_camfix_ctrl}{iter_ms_p50}{226}{}{1}
\resultdef{camfix/jeep_posefix_D_camfix_ctrl}{iter_ms_p95}{269}{}{1}
\resultdef{camfix/jeep_posefix_D_camfix_ctrl}{lpips}{0.077}{}{1}
\resultdef{camfix/jeep_posefix_D_camfix_ctrl}{mask_lpips}{0.159}{}{1}
\resultdef{camfix/jeep_posefix_D_camfix_ctrl}{mask_psnr}{22.86}{}{1}
\resultdef{camfix/jeep_posefix_D_camfix_ctrl}{mask_ssim}{0.635}{}{1}
\resultdef{camfix/jeep_posefix_D_camfix_ctrl}{mid_lpips}{0.091}{}{1}
\resultdef{camfix/jeep_posefix_D_camfix_ctrl}{mid_mask_lpips}{0.194}{}{1}
\resultdef{camfix/jeep_posefix_D_camfix_ctrl}{mid_mask_psnr}{21.66}{}{1}
\resultdef{camfix/jeep_posefix_D_camfix_ctrl}{mid_mask_ssim}{0.594}{}{1}
\resultdef{camfix/jeep_posefix_D_camfix_ctrl}{mid_psnr}{26.94}{}{1}
\resultdef{camfix/jeep_posefix_D_camfix_ctrl}{mid_ssim}{0.835}{}{1}
\resultdef{camfix/jeep_posefix_D_camfix_ctrl}{n_dynamic}{31278}{}{1}
\resultdef{camfix/jeep_posefix_D_camfix_ctrl}{n_static}{102938}{}{1}
\resultdef{camfix/jeep_posefix_D_camfix_ctrl}{psnr}{28.10}{}{1}
\resultdef{camfix/jeep_posefix_D_camfix_ctrl}{sensor_c_neg}{0.100}{}{1}
\resultdef{camfix/jeep_posefix_D_camfix_ctrl}{sensor_c_pos}{0.099}{}{1}
\resultdef{camfix/jeep_posefix_D_camfix_ctrl}{sensor_warp_max_dev}{0.296}{}{1}
\resultdef{camfix/jeep_posefix_D_camfix_ctrl}{ssim}{0.850}{}{1}
\resultdef{camfix/jeep_posefix_D_camfix_ctrl}{train_minutes}{99}{}{1}
\resultdef{camfix/jeep_posefix_D_camfix_ctrlF}{iter_ms_p50}{228}{}{1}
\resultdef{camfix/jeep_posefix_D_camfix_ctrlF}{iter_ms_p95}{271}{}{1}
\resultdef{camfix/jeep_posefix_D_camfix_ctrlF}{lpips}{0.079}{}{1}
\resultdef{camfix/jeep_posefix_D_camfix_ctrlF}{mask_lpips}{0.167}{}{1}
\resultdef{camfix/jeep_posefix_D_camfix_ctrlF}{mask_psnr}{22.89}{}{1}
\resultdef{camfix/jeep_posefix_D_camfix_ctrlF}{mask_ssim}{0.635}{}{1}
\resultdef{camfix/jeep_posefix_D_camfix_ctrlF}{mid_lpips}{0.094}{}{1}
\resultdef{camfix/jeep_posefix_D_camfix_ctrlF}{mid_mask_lpips}{0.202}{}{1}
\resultdef{camfix/jeep_posefix_D_camfix_ctrlF}{mid_mask_psnr}{21.73}{}{1}
\resultdef{camfix/jeep_posefix_D_camfix_ctrlF}{mid_mask_ssim}{0.595}{}{1}
\resultdef{camfix/jeep_posefix_D_camfix_ctrlF}{mid_psnr}{26.88}{}{1}
\resultdef{camfix/jeep_posefix_D_camfix_ctrlF}{mid_ssim}{0.835}{}{1}
\resultdef{camfix/jeep_posefix_D_camfix_ctrlF}{n_dynamic}{21119}{}{1}
\resultdef{camfix/jeep_posefix_D_camfix_ctrlF}{n_static}{110576}{}{1}
\resultdef{camfix/jeep_posefix_D_camfix_ctrlF}{psnr}{28.03}{}{1}
\resultdef{camfix/jeep_posefix_D_camfix_ctrlF}{sensor_c_neg}{0.100}{}{1}
\resultdef{camfix/jeep_posefix_D_camfix_ctrlF}{sensor_c_pos}{0.099}{}{1}
\resultdef{camfix/jeep_posefix_D_camfix_ctrlF}{sensor_warp_max_dev}{0.293}{}{1}
\resultdef{camfix/jeep_posefix_D_camfix_ctrlF}{ssim}{0.849}{}{1}
\resultdef{camfix/jeep_posefix_D_camfix_ctrlF}{train_minutes}{100}{}{1}
\resultdef{camfix/jeep_posefix_D_camfix_orbS}{iter_ms_p50}{229}{2}{2}
\resultdef{camfix/jeep_posefix_D_camfix_orbS}{iter_ms_p95}{275}{7}{2}
\resultdef{camfix/jeep_posefix_D_camfix_orbS}{lpips}{0.071}{0.001}{2}
\resultdef{camfix/jeep_posefix_D_camfix_orbS}{mask_lpips}{0.149}{0.004}{2}
\resultdef{camfix/jeep_posefix_D_camfix_orbS}{mask_psnr}{23.41}{0.07}{2}
\resultdef{camfix/jeep_posefix_D_camfix_orbS}{mask_ssim}{0.662}{0.003}{2}
\resultdef{camfix/jeep_posefix_D_camfix_orbS}{mid_lpips}{0.082}{0.003}{2}
\resultdef{camfix/jeep_posefix_D_camfix_orbS}{mid_mask_lpips}{0.185}{0.002}{2}
\resultdef{camfix/jeep_posefix_D_camfix_orbS}{mid_mask_psnr}{22.23}{0.11}{2}
\resultdef{camfix/jeep_posefix_D_camfix_orbS}{mid_mask_ssim}{0.622}{0.000}{2}
\resultdef{camfix/jeep_posefix_D_camfix_orbS}{mid_psnr}{27.96}{0.04}{2}
\resultdef{camfix/jeep_posefix_D_camfix_orbS}{mid_ssim}{0.849}{0.001}{2}
\resultdef{camfix/jeep_posefix_D_camfix_orbS}{n_dynamic}{27190}{4744}{2}
\resultdef{camfix/jeep_posefix_D_camfix_orbS}{n_static}{98858}{3526}{2}
\resultdef{camfix/jeep_posefix_D_camfix_orbS}{psnr}{28.87}{0.05}{2}
\resultdef{camfix/jeep_posefix_D_camfix_orbS}{sensor_c_neg}{0.102}{0.000}{2}
\resultdef{camfix/jeep_posefix_D_camfix_orbS}{sensor_c_pos}{0.101}{0.000}{2}
\resultdef{camfix/jeep_posefix_D_camfix_orbS}{sensor_warp_max_dev}{0.288}{0.004}{2}
\resultdef{camfix/jeep_posefix_D_camfix_orbS}{ssim}{0.860}{0.001}{2}
\resultdef{camfix/jeep_posefix_D_camfix_orbS}{train_minutes}{101}{2}{2}
\resultdef{camfix/sunflower_C_camfix_ctrl}{iter_ms_p50}{244}{}{1}
\resultdef{camfix/sunflower_C_camfix_ctrl}{iter_ms_p95}{287}{}{1}
\resultdef{camfix/sunflower_C_camfix_ctrl}{lpips}{0.050}{}{1}
\resultdef{camfix/sunflower_C_camfix_ctrl}{mask_lpips}{0.087}{}{1}
\resultdef{camfix/sunflower_C_camfix_ctrl}{mask_psnr}{23.48}{}{1}
\resultdef{camfix/sunflower_C_camfix_ctrl}{mask_ssim}{0.763}{}{1}
\resultdef{camfix/sunflower_C_camfix_ctrl}{mid_lpips}{0.060}{}{1}
\resultdef{camfix/sunflower_C_camfix_ctrl}{mid_mask_lpips}{0.109}{}{1}
\resultdef{camfix/sunflower_C_camfix_ctrl}{mid_mask_psnr}{22.10}{}{1}
\resultdef{camfix/sunflower_C_camfix_ctrl}{mid_mask_ssim}{0.741}{}{1}
\resultdef{camfix/sunflower_C_camfix_ctrl}{mid_psnr}{29.20}{}{1}
\resultdef{camfix/sunflower_C_camfix_ctrl}{mid_ssim}{0.890}{}{1}
\resultdef{camfix/sunflower_C_camfix_ctrl}{n_dynamic}{11653}{}{1}
\resultdef{camfix/sunflower_C_camfix_ctrl}{n_static}{120927}{}{1}
\resultdef{camfix/sunflower_C_camfix_ctrl}{psnr}{30.02}{}{1}
\resultdef{camfix/sunflower_C_camfix_ctrl}{sensor_c_neg}{0.115}{}{1}
\resultdef{camfix/sunflower_C_camfix_ctrl}{sensor_c_pos}{0.115}{}{1}
\resultdef{camfix/sunflower_C_camfix_ctrl}{sensor_warp_max_dev}{0.240}{}{1}
\resultdef{camfix/sunflower_C_camfix_ctrl}{ssim}{0.894}{}{1}
\resultdef{camfix/sunflower_C_camfix_ctrl}{train_minutes}{107}{}{1}
\resultdef{camfix/sunflower_C_camfix_ctrlF}{iter_ms_p50}{248}{}{1}
\resultdef{camfix/sunflower_C_camfix_ctrlF}{iter_ms_p95}{298}{}{1}
\resultdef{camfix/sunflower_C_camfix_ctrlF}{lpips}{0.042}{}{1}
\resultdef{camfix/sunflower_C_camfix_ctrlF}{mask_lpips}{0.066}{}{1}
\resultdef{camfix/sunflower_C_camfix_ctrlF}{mask_psnr}{24.63}{}{1}
\resultdef{camfix/sunflower_C_camfix_ctrlF}{mask_ssim}{0.784}{}{1}
\resultdef{camfix/sunflower_C_camfix_ctrlF}{mid_lpips}{0.049}{}{1}
\resultdef{camfix/sunflower_C_camfix_ctrlF}{mid_mask_lpips}{0.083}{}{1}
\resultdef{camfix/sunflower_C_camfix_ctrlF}{mid_mask_psnr}{23.29}{}{1}
\resultdef{camfix/sunflower_C_camfix_ctrlF}{mid_mask_ssim}{0.763}{}{1}
\resultdef{camfix/sunflower_C_camfix_ctrlF}{mid_psnr}{29.92}{}{1}
\resultdef{camfix/sunflower_C_camfix_ctrlF}{mid_ssim}{0.894}{}{1}
\resultdef{camfix/sunflower_C_camfix_ctrlF}{n_dynamic}{13157}{}{1}
\resultdef{camfix/sunflower_C_camfix_ctrlF}{n_static}{120611}{}{1}
\resultdef{camfix/sunflower_C_camfix_ctrlF}{psnr}{30.62}{}{1}
\resultdef{camfix/sunflower_C_camfix_ctrlF}{sensor_c_neg}{0.115}{}{1}
\resultdef{camfix/sunflower_C_camfix_ctrlF}{sensor_c_pos}{0.114}{}{1}
\resultdef{camfix/sunflower_C_camfix_ctrlF}{sensor_warp_max_dev}{0.240}{}{1}
\resultdef{camfix/sunflower_C_camfix_ctrlF}{ssim}{0.897}{}{1}
\resultdef{camfix/sunflower_C_camfix_ctrlF}{train_minutes}{109}{}{1}
\resultdef{camfix/sunflower_C_camfix_orbS}{iter_ms_p50}{244}{2}{2}
\resultdef{camfix/sunflower_C_camfix_orbS}{iter_ms_p95}{288}{1}{2}
\resultdef{camfix/sunflower_C_camfix_orbS}{lpips}{0.048}{0.004}{2}
\resultdef{camfix/sunflower_C_camfix_orbS}{mask_lpips}{0.078}{0.009}{2}
\resultdef{camfix/sunflower_C_camfix_orbS}{mask_psnr}{24.31}{0.46}{2}
\resultdef{camfix/sunflower_C_camfix_orbS}{mask_ssim}{0.781}{0.006}{2}
\resultdef{camfix/sunflower_C_camfix_orbS}{mid_lpips}{0.055}{0.004}{2}
\resultdef{camfix/sunflower_C_camfix_orbS}{mid_mask_lpips}{0.096}{0.009}{2}
\resultdef{camfix/sunflower_C_camfix_orbS}{mid_mask_psnr}{22.96}{0.33}{2}
\resultdef{camfix/sunflower_C_camfix_orbS}{mid_mask_ssim}{0.760}{0.005}{2}
\resultdef{camfix/sunflower_C_camfix_orbS}{mid_psnr}{29.66}{0.24}{2}
\resultdef{camfix/sunflower_C_camfix_orbS}{mid_ssim}{0.893}{0.001}{2}
\resultdef{camfix/sunflower_C_camfix_orbS}{n_dynamic}{11778}{138}{2}
\resultdef{camfix/sunflower_C_camfix_orbS}{n_static}{119283}{4422}{2}
\resultdef{camfix/sunflower_C_camfix_orbS}{psnr}{30.41}{0.30}{2}
\resultdef{camfix/sunflower_C_camfix_orbS}{sensor_c_neg}{0.116}{0.001}{2}
\resultdef{camfix/sunflower_C_camfix_orbS}{sensor_c_pos}{0.115}{0.001}{2}
\resultdef{camfix/sunflower_C_camfix_orbS}{sensor_warp_max_dev}{0.239}{0.000}{2}
\resultdef{camfix/sunflower_C_camfix_orbS}{ssim}{0.896}{0.001}{2}
\resultdef{camfix/sunflower_C_camfix_orbS}{train_minutes}{107}{0}{2}
\resultdef{camfix/sunflower_D_camfix_TEk}{iter_ms_p50}{243}{}{1}
\resultdef{camfix/sunflower_D_camfix_TEk}{iter_ms_p95}{286}{}{1}
\resultdef{camfix/sunflower_D_camfix_TEk}{lpips}{0.101}{}{1}
\resultdef{camfix/sunflower_D_camfix_TEk}{mask_lpips}{0.195}{}{1}
\resultdef{camfix/sunflower_D_camfix_TEk}{mask_psnr}{19.76}{}{1}
\resultdef{camfix/sunflower_D_camfix_TEk}{mask_ssim}{0.678}{}{1}
\resultdef{camfix/sunflower_D_camfix_TEk}{mid_lpips}{0.118}{}{1}
\resultdef{camfix/sunflower_D_camfix_TEk}{mid_mask_lpips}{0.218}{}{1}
\resultdef{camfix/sunflower_D_camfix_TEk}{mid_mask_psnr}{19.47}{}{1}
\resultdef{camfix/sunflower_D_camfix_TEk}{mid_mask_ssim}{0.678}{}{1}
\resultdef{camfix/sunflower_D_camfix_TEk}{mid_psnr}{26.42}{}{1}
\resultdef{camfix/sunflower_D_camfix_TEk}{mid_ssim}{0.861}{}{1}
\resultdef{camfix/sunflower_D_camfix_TEk}{n_dynamic}{7748}{}{1}
\resultdef{camfix/sunflower_D_camfix_TEk}{n_static}{154071}{}{1}
\resultdef{camfix/sunflower_D_camfix_TEk}{psnr}{26.94}{}{1}
\resultdef{camfix/sunflower_D_camfix_TEk}{sensor_c_neg}{0.107}{}{1}
\resultdef{camfix/sunflower_D_camfix_TEk}{sensor_c_pos}{0.107}{}{1}
\resultdef{camfix/sunflower_D_camfix_TEk}{sensor_warp_max_dev}{0.273}{}{1}
\resultdef{camfix/sunflower_D_camfix_TEk}{ssim}{0.867}{}{1}
\resultdef{camfix/sunflower_D_camfix_TEk}{train_minutes}{109}{}{1}
\resultdef{camfix/sunflower_D_camfix_ctrl}{iter_ms_p50}{247}{}{1}
\resultdef{camfix/sunflower_D_camfix_ctrl}{iter_ms_p95}{294}{}{1}
\resultdef{camfix/sunflower_D_camfix_ctrl}{lpips}{0.102}{}{1}
\resultdef{camfix/sunflower_D_camfix_ctrl}{mask_lpips}{0.197}{}{1}
\resultdef{camfix/sunflower_D_camfix_ctrl}{mask_psnr}{19.53}{}{1}
\resultdef{camfix/sunflower_D_camfix_ctrl}{mask_ssim}{0.674}{}{1}
\resultdef{camfix/sunflower_D_camfix_ctrl}{mid_lpips}{0.114}{}{1}
\resultdef{camfix/sunflower_D_camfix_ctrl}{mid_mask_lpips}{0.219}{}{1}
\resultdef{camfix/sunflower_D_camfix_ctrl}{mid_mask_psnr}{18.96}{}{1}
\resultdef{camfix/sunflower_D_camfix_ctrl}{mid_mask_ssim}{0.666}{}{1}
\resultdef{camfix/sunflower_D_camfix_ctrl}{mid_psnr}{26.29}{}{1}
\resultdef{camfix/sunflower_D_camfix_ctrl}{mid_ssim}{0.862}{}{1}
\resultdef{camfix/sunflower_D_camfix_ctrl}{n_dynamic}{6639}{}{1}
\resultdef{camfix/sunflower_D_camfix_ctrl}{n_static}{144766}{}{1}
\resultdef{camfix/sunflower_D_camfix_ctrl}{psnr}{26.74}{}{1}
\resultdef{camfix/sunflower_D_camfix_ctrl}{sensor_c_neg}{0.107}{}{1}
\resultdef{camfix/sunflower_D_camfix_ctrl}{sensor_c_pos}{0.107}{}{1}
\resultdef{camfix/sunflower_D_camfix_ctrl}{sensor_warp_max_dev}{0.276}{}{1}
\resultdef{camfix/sunflower_D_camfix_ctrl}{ssim}{0.866}{}{1}
\resultdef{camfix/sunflower_D_camfix_ctrl}{train_minutes}{108}{}{1}
\resultdef{camfix/sunflower_D_camfix_ctrlF}{iter_ms_p50}{240}{}{1}
\resultdef{camfix/sunflower_D_camfix_ctrlF}{iter_ms_p95}{282}{}{1}
\resultdef{camfix/sunflower_D_camfix_ctrlF}{lpips}{0.101}{}{1}
\resultdef{camfix/sunflower_D_camfix_ctrlF}{mask_lpips}{0.200}{}{1}
\resultdef{camfix/sunflower_D_camfix_ctrlF}{mask_psnr}{19.50}{}{1}
\resultdef{camfix/sunflower_D_camfix_ctrlF}{mask_ssim}{0.664}{}{1}
\resultdef{camfix/sunflower_D_camfix_ctrlF}{mid_lpips}{0.113}{}{1}
\resultdef{camfix/sunflower_D_camfix_ctrlF}{mid_mask_lpips}{0.225}{}{1}
\resultdef{camfix/sunflower_D_camfix_ctrlF}{mid_mask_psnr}{18.96}{}{1}
\resultdef{camfix/sunflower_D_camfix_ctrlF}{mid_mask_ssim}{0.661}{}{1}
\resultdef{camfix/sunflower_D_camfix_ctrlF}{mid_psnr}{26.28}{}{1}
\resultdef{camfix/sunflower_D_camfix_ctrlF}{mid_ssim}{0.861}{}{1}
\resultdef{camfix/sunflower_D_camfix_ctrlF}{n_dynamic}{3865}{}{1}
\resultdef{camfix/sunflower_D_camfix_ctrlF}{n_static}{143436}{}{1}
\resultdef{camfix/sunflower_D_camfix_ctrlF}{psnr}{26.79}{}{1}
\resultdef{camfix/sunflower_D_camfix_ctrlF}{sensor_c_neg}{0.107}{}{1}
\resultdef{camfix/sunflower_D_camfix_ctrlF}{sensor_c_pos}{0.107}{}{1}
\resultdef{camfix/sunflower_D_camfix_ctrlF}{sensor_warp_max_dev}{0.271}{}{1}
\resultdef{camfix/sunflower_D_camfix_ctrlF}{ssim}{0.866}{}{1}
\resultdef{camfix/sunflower_D_camfix_ctrlF}{train_minutes}{105}{}{1}
\resultdef{camfix/sunflower_D_camfix_orbS}{iter_ms_p50}{222}{34}{2}
\resultdef{camfix/sunflower_D_camfix_orbS}{iter_ms_p95}{266}{44}{2}
\resultdef{camfix/sunflower_D_camfix_orbS}{lpips}{0.099}{0.005}{2}
\resultdef{camfix/sunflower_D_camfix_orbS}{mask_lpips}{0.193}{0.006}{2}
\resultdef{camfix/sunflower_D_camfix_orbS}{mask_psnr}{19.80}{0.20}{2}
\resultdef{camfix/sunflower_D_camfix_orbS}{mask_ssim}{0.679}{0.003}{2}
\resultdef{camfix/sunflower_D_camfix_orbS}{mid_lpips}{0.109}{0.004}{2}
\resultdef{camfix/sunflower_D_camfix_orbS}{mid_mask_lpips}{0.211}{0.001}{2}
\resultdef{camfix/sunflower_D_camfix_orbS}{mid_mask_psnr}{19.50}{0.09}{2}
\resultdef{camfix/sunflower_D_camfix_orbS}{mid_mask_ssim}{0.676}{0.005}{2}
\resultdef{camfix/sunflower_D_camfix_orbS}{mid_psnr}{26.76}{0.26}{2}
\resultdef{camfix/sunflower_D_camfix_orbS}{mid_ssim}{0.865}{0.002}{2}
\resultdef{camfix/sunflower_D_camfix_orbS}{n_dynamic}{6410}{721}{2}
\resultdef{camfix/sunflower_D_camfix_orbS}{n_static}{149050}{6176}{2}
\resultdef{camfix/sunflower_D_camfix_orbS}{psnr}{26.98}{0.30}{2}
\resultdef{camfix/sunflower_D_camfix_orbS}{sensor_c_neg}{0.108}{0.000}{2}
\resultdef{camfix/sunflower_D_camfix_orbS}{sensor_c_pos}{0.108}{0.000}{2}
\resultdef{camfix/sunflower_D_camfix_orbS}{sensor_warp_max_dev}{0.272}{0.005}{2}
\resultdef{camfix/sunflower_D_camfix_orbS}{ssim}{0.868}{0.002}{2}
\resultdef{camfix/sunflower_D_camfix_orbS}{train_minutes}{98}{15}{2}
\resultdef{core/bird_C_bases-evL1-cgrad-it30k}{iter_ms_p50}{90}{1}{3}
\resultdef{core/bird_C_bases-evL1-cgrad-it30k}{iter_ms_p95}{104}{2}{3}
\resultdef{core/bird_C_bases-evL1-cgrad-it30k}{lpips}{0.061}{0.002}{3}
\resultdef{core/bird_C_bases-evL1-cgrad-it30k}{mask_lpips}{0.130}{0.004}{3}
\resultdef{core/bird_C_bases-evL1-cgrad-it30k}{mask_psnr}{26.42}{0.10}{3}
\resultdef{core/bird_C_bases-evL1-cgrad-it30k}{mask_ssim}{0.752}{0.002}{3}
\resultdef{core/bird_C_bases-evL1-cgrad-it30k}{mid_lpips}{0.070}{0.001}{3}
\resultdef{core/bird_C_bases-evL1-cgrad-it30k}{mid_mask_lpips}{0.154}{0.003}{3}
\resultdef{core/bird_C_bases-evL1-cgrad-it30k}{mid_mask_psnr}{25.23}{0.07}{3}
\resultdef{core/bird_C_bases-evL1-cgrad-it30k}{mid_mask_ssim}{0.733}{0.001}{3}
\resultdef{core/bird_C_bases-evL1-cgrad-it30k}{mid_psnr}{31.90}{0.03}{3}
\resultdef{core/bird_C_bases-evL1-cgrad-it30k}{mid_ssim}{0.893}{0.000}{3}
\resultdef{core/bird_C_bases-evL1-cgrad-it30k}{n_dynamic}{37296}{10715}{3}
\resultdef{core/bird_C_bases-evL1-cgrad-it30k}{n_static}{71789}{7497}{3}
\resultdef{core/bird_C_bases-evL1-cgrad-it30k}{psnr}{32.83}{0.06}{3}
\resultdef{core/bird_C_bases-evL1-cgrad-it30k}{ssim}{0.897}{0.000}{3}
\resultdef{core/bird_C_bases-evL1-cgrad-it30k}{train_minutes}{40}{0}{3}
\resultdef{core/bird_C_bases-evL1-cgrad-it30k-drop10}{iter_ms_p50}{90}{2}{3}
\resultdef{core/bird_C_bases-evL1-cgrad-it30k-drop10}{iter_ms_p95}{106}{3}{3}
\resultdef{core/bird_C_bases-evL1-cgrad-it30k-drop10}{lpips}{0.069}{0.000}{3}
\resultdef{core/bird_C_bases-evL1-cgrad-it30k-drop10}{mask_lpips}{0.150}{0.001}{3}
\resultdef{core/bird_C_bases-evL1-cgrad-it30k-drop10}{mask_psnr}{25.33}{0.09}{3}
\resultdef{core/bird_C_bases-evL1-cgrad-it30k-drop10}{mask_ssim}{0.741}{0.002}{3}
\resultdef{core/bird_C_bases-evL1-cgrad-it30k-drop10}{mid_lpips}{0.078}{0.000}{3}
\resultdef{core/bird_C_bases-evL1-cgrad-it30k-drop10}{mid_mask_lpips}{0.176}{0.003}{3}
\resultdef{core/bird_C_bases-evL1-cgrad-it30k-drop10}{mid_mask_psnr}{24.09}{0.08}{3}
\resultdef{core/bird_C_bases-evL1-cgrad-it30k-drop10}{mid_mask_ssim}{0.722}{0.001}{3}
\resultdef{core/bird_C_bases-evL1-cgrad-it30k-drop10}{mid_psnr}{30.91}{0.08}{3}
\resultdef{core/bird_C_bases-evL1-cgrad-it30k-drop10}{mid_ssim}{0.891}{0.000}{3}
\resultdef{core/bird_C_bases-evL1-cgrad-it30k-drop10}{n_dynamic}{38520}{6010}{3}
\resultdef{core/bird_C_bases-evL1-cgrad-it30k-drop10}{n_static}{72874}{11947}{3}
\resultdef{core/bird_C_bases-evL1-cgrad-it30k-drop10}{psnr}{31.90}{0.07}{3}
\resultdef{core/bird_C_bases-evL1-cgrad-it30k-drop10}{ssim}{0.895}{0.000}{3}
\resultdef{core/bird_C_bases-evL1-cgrad-it30k-drop10}{train_minutes}{40}{1}{3}
\resultdef{core/bird_C_bases-evL1-cgrad-it50k}{iter_ms_p50}{82}{1}{3}
\resultdef{core/bird_C_bases-evL1-cgrad-it50k}{iter_ms_p95}{105}{2}{3}
\resultdef{core/bird_C_bases-evL1-cgrad-it50k}{lpips}{0.060}{0.001}{3}
\resultdef{core/bird_C_bases-evL1-cgrad-it50k}{mask_lpips}{0.126}{0.002}{3}
\resultdef{core/bird_C_bases-evL1-cgrad-it50k}{mask_psnr}{26.39}{0.05}{3}
\resultdef{core/bird_C_bases-evL1-cgrad-it50k}{mask_ssim}{0.748}{0.001}{3}
\resultdef{core/bird_C_bases-evL1-cgrad-it50k}{mid_lpips}{0.068}{0.001}{3}
\resultdef{core/bird_C_bases-evL1-cgrad-it50k}{mid_mask_lpips}{0.150}{0.000}{3}
\resultdef{core/bird_C_bases-evL1-cgrad-it50k}{mid_mask_psnr}{25.28}{0.06}{3}
\resultdef{core/bird_C_bases-evL1-cgrad-it50k}{mid_mask_ssim}{0.729}{0.001}{3}
\resultdef{core/bird_C_bases-evL1-cgrad-it50k}{mid_psnr}{31.92}{0.06}{3}
\resultdef{core/bird_C_bases-evL1-cgrad-it50k}{mid_ssim}{0.892}{0.000}{3}
\resultdef{core/bird_C_bases-evL1-cgrad-it50k}{n_dynamic}{38067}{1856}{3}
\resultdef{core/bird_C_bases-evL1-cgrad-it50k}{n_static}{66919}{1506}{3}
\resultdef{core/bird_C_bases-evL1-cgrad-it50k}{psnr}{32.80}{0.01}{3}
\resultdef{core/bird_C_bases-evL1-cgrad-it50k}{ssim}{0.896}{0.000}{3}
\resultdef{core/bird_C_bases-evL1-cgrad-it50k}{train_minutes}{67}{1}{3}
\resultdef{core/bird_C_bases-evL1-cgrad-it50k-drop10}{iter_ms_p50}{81}{1}{3}
\resultdef{core/bird_C_bases-evL1-cgrad-it50k-drop10}{iter_ms_p95}{104}{2}{3}
\resultdef{core/bird_C_bases-evL1-cgrad-it50k-drop10}{lpips}{0.069}{0.000}{3}
\resultdef{core/bird_C_bases-evL1-cgrad-it50k-drop10}{mask_lpips}{0.147}{0.002}{3}
\resultdef{core/bird_C_bases-evL1-cgrad-it50k-drop10}{mask_psnr}{25.33}{0.08}{3}
\resultdef{core/bird_C_bases-evL1-cgrad-it50k-drop10}{mask_ssim}{0.736}{0.002}{3}
\resultdef{core/bird_C_bases-evL1-cgrad-it50k-drop10}{mid_lpips}{0.078}{0.001}{3}
\resultdef{core/bird_C_bases-evL1-cgrad-it50k-drop10}{mid_mask_lpips}{0.175}{0.002}{3}
\resultdef{core/bird_C_bases-evL1-cgrad-it50k-drop10}{mid_mask_psnr}{23.98}{0.04}{3}
\resultdef{core/bird_C_bases-evL1-cgrad-it50k-drop10}{mid_mask_ssim}{0.717}{0.001}{3}
\resultdef{core/bird_C_bases-evL1-cgrad-it50k-drop10}{mid_psnr}{30.81}{0.03}{3}
\resultdef{core/bird_C_bases-evL1-cgrad-it50k-drop10}{mid_ssim}{0.889}{0.000}{3}
\resultdef{core/bird_C_bases-evL1-cgrad-it50k-drop10}{n_dynamic}{32911}{4757}{3}
\resultdef{core/bird_C_bases-evL1-cgrad-it50k-drop10}{n_static}{73090}{4296}{3}
\resultdef{core/bird_C_bases-evL1-cgrad-it50k-drop10}{psnr}{31.84}{0.05}{3}
\resultdef{core/bird_C_bases-evL1-cgrad-it50k-drop10}{ssim}{0.893}{0.000}{3}
\resultdef{core/bird_C_bases-evL1-cgrad-it50k-drop10}{train_minutes}{66}{1}{3}
\resultdef{core/bird_C_bases-evL1-cgrad-it50ks}{iter_ms_p50}{98}{3}{3}
\resultdef{core/bird_C_bases-evL1-cgrad-it50ks}{iter_ms_p95}{118}{4}{3}
\resultdef{core/bird_C_bases-evL1-cgrad-it50ks}{lpips}{0.060}{0.001}{3}
\resultdef{core/bird_C_bases-evL1-cgrad-it50ks}{mask_lpips}{0.122}{0.002}{3}
\resultdef{core/bird_C_bases-evL1-cgrad-it50ks}{mask_psnr}{26.84}{0.11}{3}
\resultdef{core/bird_C_bases-evL1-cgrad-it50ks}{mask_ssim}{0.754}{0.001}{3}
\resultdef{core/bird_C_bases-evL1-cgrad-it50ks}{mid_lpips}{0.066}{0.001}{3}
\resultdef{core/bird_C_bases-evL1-cgrad-it50ks}{mid_mask_lpips}{0.142}{0.003}{3}
\resultdef{core/bird_C_bases-evL1-cgrad-it50ks}{mid_mask_psnr}{25.82}{0.10}{3}
\resultdef{core/bird_C_bases-evL1-cgrad-it50ks}{mid_mask_ssim}{0.736}{0.002}{3}
\resultdef{core/bird_C_bases-evL1-cgrad-it50ks}{mid_psnr}{32.23}{0.04}{3}
\resultdef{core/bird_C_bases-evL1-cgrad-it50ks}{mid_ssim}{0.893}{0.000}{3}
\resultdef{core/bird_C_bases-evL1-cgrad-it50ks}{n_dynamic}{42009}{16439}{3}
\resultdef{core/bird_C_bases-evL1-cgrad-it50ks}{n_static}{78045}{13645}{3}
\resultdef{core/bird_C_bases-evL1-cgrad-it50ks}{psnr}{32.98}{0.07}{3}
\resultdef{core/bird_C_bases-evL1-cgrad-it50ks}{ssim}{0.896}{0.000}{3}
\resultdef{core/bird_C_bases-evL1-cgrad-it50ks}{train_minutes}{77}{2}{3}
\resultdef{core/bird_C_bases-evL1-cgrad-it50ks-drop10}{iter_ms_p50}{97}{2}{3}
\resultdef{core/bird_C_bases-evL1-cgrad-it50ks-drop10}{iter_ms_p95}{118}{5}{3}
\resultdef{core/bird_C_bases-evL1-cgrad-it50ks-drop10}{lpips}{0.070}{0.002}{3}
\resultdef{core/bird_C_bases-evL1-cgrad-it50ks-drop10}{mask_lpips}{0.147}{0.004}{3}
\resultdef{core/bird_C_bases-evL1-cgrad-it50ks-drop10}{mask_psnr}{25.52}{0.15}{3}
\resultdef{core/bird_C_bases-evL1-cgrad-it50ks-drop10}{mask_ssim}{0.739}{0.001}{3}
\resultdef{core/bird_C_bases-evL1-cgrad-it50ks-drop10}{mid_lpips}{0.078}{0.001}{3}
\resultdef{core/bird_C_bases-evL1-cgrad-it50ks-drop10}{mid_mask_lpips}{0.171}{0.004}{3}
\resultdef{core/bird_C_bases-evL1-cgrad-it50ks-drop10}{mid_mask_psnr}{24.37}{0.14}{3}
\resultdef{core/bird_C_bases-evL1-cgrad-it50ks-drop10}{mid_mask_ssim}{0.721}{0.001}{3}
\resultdef{core/bird_C_bases-evL1-cgrad-it50ks-drop10}{mid_psnr}{30.90}{0.05}{3}
\resultdef{core/bird_C_bases-evL1-cgrad-it50ks-drop10}{mid_ssim}{0.888}{0.000}{3}
\resultdef{core/bird_C_bases-evL1-cgrad-it50ks-drop10}{n_dynamic}{34282}{4771}{3}
\resultdef{core/bird_C_bases-evL1-cgrad-it50ks-drop10}{n_static}{102505}{23090}{3}
\resultdef{core/bird_C_bases-evL1-cgrad-it50ks-drop10}{psnr}{31.78}{0.09}{3}
\resultdef{core/bird_C_bases-evL1-cgrad-it50ks-drop10}{ssim}{0.892}{0.000}{3}
\resultdef{core/bird_C_bases-evL1-cgrad-it50ks-drop10}{train_minutes}{76}{2}{3}
\resultdef{corgs/excavator_C_corgs_arm}{iter_ms_p50}{581}{}{1}
\resultdef{corgs/excavator_C_corgs_arm}{iter_ms_p95}{662}{}{1}
\resultdef{corgs/excavator_C_corgs_arm}{lpips}{0.066}{}{1}
\resultdef{corgs/excavator_C_corgs_arm}{mask_lpips}{0.096}{}{1}
\resultdef{corgs/excavator_C_corgs_arm}{mask_psnr}{27.45}{}{1}
\resultdef{corgs/excavator_C_corgs_arm}{mask_ssim}{0.835}{}{1}
\resultdef{corgs/excavator_C_corgs_arm}{mid_lpips}{0.070}{}{1}
\resultdef{corgs/excavator_C_corgs_arm}{mid_mask_lpips}{0.105}{}{1}
\resultdef{corgs/excavator_C_corgs_arm}{mid_mask_psnr}{26.56}{}{1}
\resultdef{corgs/excavator_C_corgs_arm}{mid_mask_ssim}{0.826}{}{1}
\resultdef{corgs/excavator_C_corgs_arm}{mid_psnr}{32.07}{}{1}
\resultdef{corgs/excavator_C_corgs_arm}{mid_ssim}{0.929}{}{1}
\resultdef{corgs/excavator_C_corgs_arm}{n_dynamic}{22991}{}{1}
\resultdef{corgs/excavator_C_corgs_arm}{n_static}{62320}{}{1}
\resultdef{corgs/excavator_C_corgs_arm}{psnr}{32.81}{}{1}
\resultdef{corgs/excavator_C_corgs_arm}{sensor_c_neg}{0.127}{}{1}
\resultdef{corgs/excavator_C_corgs_arm}{sensor_c_pos}{0.123}{}{1}
\resultdef{corgs/excavator_C_corgs_arm}{sensor_warp_max_dev}{0.252}{}{1}
\resultdef{corgs/excavator_C_corgs_arm}{ssim}{0.931}{}{1}
\resultdef{corgs/excavator_C_corgs_arm}{train_minutes}{249}{}{1}
\resultdef{corgs/excavator_C_corgs_ctrl}{iter_ms_p50}{525}{}{1}
\resultdef{corgs/excavator_C_corgs_ctrl}{iter_ms_p95}{599}{}{1}
\resultdef{corgs/excavator_C_corgs_ctrl}{lpips}{0.064}{}{1}
\resultdef{corgs/excavator_C_corgs_ctrl}{mask_lpips}{0.092}{}{1}
\resultdef{corgs/excavator_C_corgs_ctrl}{mask_psnr}{27.15}{}{1}
\resultdef{corgs/excavator_C_corgs_ctrl}{mask_ssim}{0.820}{}{1}
\resultdef{corgs/excavator_C_corgs_ctrl}{mid_lpips}{0.074}{}{1}
\resultdef{corgs/excavator_C_corgs_ctrl}{mid_mask_lpips}{0.110}{}{1}
\resultdef{corgs/excavator_C_corgs_ctrl}{mid_mask_psnr}{26.10}{}{1}
\resultdef{corgs/excavator_C_corgs_ctrl}{mid_mask_ssim}{0.802}{}{1}
\resultdef{corgs/excavator_C_corgs_ctrl}{mid_psnr}{31.50}{}{1}
\resultdef{corgs/excavator_C_corgs_ctrl}{mid_ssim}{0.920}{}{1}
\resultdef{corgs/excavator_C_corgs_ctrl}{n_dynamic}{17271}{}{1}
\resultdef{corgs/excavator_C_corgs_ctrl}{n_static}{65926}{}{1}
\resultdef{corgs/excavator_C_corgs_ctrl}{psnr}{32.45}{}{1}
\resultdef{corgs/excavator_C_corgs_ctrl}{sensor_c_neg}{0.127}{}{1}
\resultdef{corgs/excavator_C_corgs_ctrl}{sensor_c_pos}{0.123}{}{1}
\resultdef{corgs/excavator_C_corgs_ctrl}{sensor_warp_max_dev}{0.257}{}{1}
\resultdef{corgs/excavator_C_corgs_ctrl}{ssim}{0.925}{}{1}
\resultdef{corgs/excavator_C_corgs_ctrl}{train_minutes}{224}{}{1}
\resultdef{corgs/excavator_C_corgs_ts1}{iter_ms_p50}{291}{}{1}
\resultdef{corgs/excavator_C_corgs_ts1}{iter_ms_p95}{336}{}{1}
\resultdef{corgs/excavator_C_corgs_ts1}{lpips}{0.072}{}{1}
\resultdef{corgs/excavator_C_corgs_ts1}{mask_lpips}{0.102}{}{1}
\resultdef{corgs/excavator_C_corgs_ts1}{mask_psnr}{27.20}{}{1}
\resultdef{corgs/excavator_C_corgs_ts1}{mask_ssim}{0.822}{}{1}
\resultdef{corgs/excavator_C_corgs_ts1}{mid_lpips}{0.079}{}{1}
\resultdef{corgs/excavator_C_corgs_ts1}{mid_mask_lpips}{0.113}{}{1}
\resultdef{corgs/excavator_C_corgs_ts1}{mid_mask_psnr}{26.46}{}{1}
\resultdef{corgs/excavator_C_corgs_ts1}{mid_mask_ssim}{0.810}{}{1}
\resultdef{corgs/excavator_C_corgs_ts1}{mid_psnr}{31.67}{}{1}
\resultdef{corgs/excavator_C_corgs_ts1}{mid_ssim}{0.921}{}{1}
\resultdef{corgs/excavator_C_corgs_ts1}{n_dynamic}{18397}{}{1}
\resultdef{corgs/excavator_C_corgs_ts1}{n_static}{60166}{}{1}
\resultdef{corgs/excavator_C_corgs_ts1}{psnr}{32.34}{}{1}
\resultdef{corgs/excavator_C_corgs_ts1}{sensor_c_neg}{0.128}{}{1}
\resultdef{corgs/excavator_C_corgs_ts1}{sensor_c_pos}{0.124}{}{1}
\resultdef{corgs/excavator_C_corgs_ts1}{sensor_warp_max_dev}{0.267}{}{1}
\resultdef{corgs/excavator_C_corgs_ts1}{ssim}{0.924}{}{1}
\resultdef{corgs/excavator_C_corgs_ts1}{train_minutes}{125}{}{1}
\resultdef{corgs/excavator_C_corgs_ts2}{iter_ms_p50}{617}{}{1}
\resultdef{corgs/excavator_C_corgs_ts2}{iter_ms_p95}{719}{}{1}
\resultdef{corgs/excavator_C_corgs_ts2}{lpips}{0.071}{}{1}
\resultdef{corgs/excavator_C_corgs_ts2}{mask_lpips}{0.102}{}{1}
\resultdef{corgs/excavator_C_corgs_ts2}{mask_psnr}{27.82}{}{1}
\resultdef{corgs/excavator_C_corgs_ts2}{mask_ssim}{0.838}{}{1}
\resultdef{corgs/excavator_C_corgs_ts2}{mid_lpips}{0.076}{}{1}
\resultdef{corgs/excavator_C_corgs_ts2}{mid_mask_lpips}{0.112}{}{1}
\resultdef{corgs/excavator_C_corgs_ts2}{mid_mask_psnr}{27.17}{}{1}
\resultdef{corgs/excavator_C_corgs_ts2}{mid_mask_ssim}{0.829}{}{1}
\resultdef{corgs/excavator_C_corgs_ts2}{mid_psnr}{32.45}{}{1}
\resultdef{corgs/excavator_C_corgs_ts2}{mid_ssim}{0.928}{}{1}
\resultdef{corgs/excavator_C_corgs_ts2}{n_dynamic}{15915}{}{1}
\resultdef{corgs/excavator_C_corgs_ts2}{n_static}{58746}{}{1}
\resultdef{corgs/excavator_C_corgs_ts2}{psnr}{33.01}{}{1}
\resultdef{corgs/excavator_C_corgs_ts2}{sensor_c_neg}{0.127}{}{1}
\resultdef{corgs/excavator_C_corgs_ts2}{sensor_c_pos}{0.124}{}{1}
\resultdef{corgs/excavator_C_corgs_ts2}{sensor_warp_max_dev}{0.255}{}{1}
\resultdef{corgs/excavator_C_corgs_ts2}{ssim}{0.930}{}{1}
\resultdef{corgs/excavator_C_corgs_ts2}{train_minutes}{267}{}{1}
\resultdef{corgs/sunflower_D_corgs_arm}{iter_ms_p50}{493}{}{1}
\resultdef{corgs/sunflower_D_corgs_arm}{iter_ms_p95}{572}{}{1}
\resultdef{corgs/sunflower_D_corgs_arm}{lpips}{0.100}{}{1}
\resultdef{corgs/sunflower_D_corgs_arm}{mask_lpips}{0.219}{}{1}
\resultdef{corgs/sunflower_D_corgs_arm}{mask_psnr}{18.73}{}{1}
\resultdef{corgs/sunflower_D_corgs_arm}{mask_ssim}{0.693}{}{1}
\resultdef{corgs/sunflower_D_corgs_arm}{mid_lpips}{0.110}{}{1}
\resultdef{corgs/sunflower_D_corgs_arm}{mid_mask_lpips}{0.244}{}{1}
\resultdef{corgs/sunflower_D_corgs_arm}{mid_mask_psnr}{18.13}{}{1}
\resultdef{corgs/sunflower_D_corgs_arm}{mid_mask_ssim}{0.689}{}{1}
\resultdef{corgs/sunflower_D_corgs_arm}{mid_psnr}{26.23}{}{1}
\resultdef{corgs/sunflower_D_corgs_arm}{mid_ssim}{0.879}{}{1}
\resultdef{corgs/sunflower_D_corgs_arm}{n_dynamic}{5411}{}{1}
\resultdef{corgs/sunflower_D_corgs_arm}{n_static}{139713}{}{1}
\resultdef{corgs/sunflower_D_corgs_arm}{psnr}{26.72}{}{1}
\resultdef{corgs/sunflower_D_corgs_arm}{sensor_c_neg}{0.107}{}{1}
\resultdef{corgs/sunflower_D_corgs_arm}{sensor_c_pos}{0.107}{}{1}
\resultdef{corgs/sunflower_D_corgs_arm}{sensor_warp_max_dev}{0.278}{}{1}
\resultdef{corgs/sunflower_D_corgs_arm}{ssim}{0.881}{}{1}
\resultdef{corgs/sunflower_D_corgs_arm}{train_minutes}{209}{}{1}
\resultdef{corgs/sunflower_D_corgs_ctrl}{iter_ms_p50}{447}{}{1}
\resultdef{corgs/sunflower_D_corgs_ctrl}{iter_ms_p95}{535}{}{1}
\resultdef{corgs/sunflower_D_corgs_ctrl}{lpips}{0.089}{}{1}
\resultdef{corgs/sunflower_D_corgs_ctrl}{mask_lpips}{0.174}{}{1}
\resultdef{corgs/sunflower_D_corgs_ctrl}{mask_psnr}{19.90}{}{1}
\resultdef{corgs/sunflower_D_corgs_ctrl}{mask_ssim}{0.673}{}{1}
\resultdef{corgs/sunflower_D_corgs_ctrl}{mid_lpips}{0.100}{}{1}
\resultdef{corgs/sunflower_D_corgs_ctrl}{mid_mask_lpips}{0.197}{}{1}
\resultdef{corgs/sunflower_D_corgs_ctrl}{mid_mask_psnr}{19.46}{}{1}
\resultdef{corgs/sunflower_D_corgs_ctrl}{mid_mask_ssim}{0.666}{}{1}
\resultdef{corgs/sunflower_D_corgs_ctrl}{mid_psnr}{26.66}{}{1}
\resultdef{corgs/sunflower_D_corgs_ctrl}{mid_ssim}{0.863}{}{1}
\resultdef{corgs/sunflower_D_corgs_ctrl}{n_dynamic}{11931}{}{1}
\resultdef{corgs/sunflower_D_corgs_ctrl}{n_static}{144438}{}{1}
\resultdef{corgs/sunflower_D_corgs_ctrl}{psnr}{27.15}{}{1}
\resultdef{corgs/sunflower_D_corgs_ctrl}{sensor_c_neg}{0.108}{}{1}
\resultdef{corgs/sunflower_D_corgs_ctrl}{sensor_c_pos}{0.108}{}{1}
\resultdef{corgs/sunflower_D_corgs_ctrl}{sensor_warp_max_dev}{0.276}{}{1}
\resultdef{corgs/sunflower_D_corgs_ctrl}{ssim}{0.867}{}{1}
\resultdef{corgs/sunflower_D_corgs_ctrl}{train_minutes}{191}{}{1}
\resultdef{corgs/sunflower_D_corgs_ts1}{iter_ms_p50}{250}{}{1}
\resultdef{corgs/sunflower_D_corgs_ts1}{iter_ms_p95}{292}{}{1}
\resultdef{corgs/sunflower_D_corgs_ts1}{lpips}{0.096}{}{1}
\resultdef{corgs/sunflower_D_corgs_ts1}{mask_lpips}{0.194}{}{1}
\resultdef{corgs/sunflower_D_corgs_ts1}{mask_psnr}{18.98}{}{1}
\resultdef{corgs/sunflower_D_corgs_ts1}{mask_ssim}{0.659}{}{1}
\resultdef{corgs/sunflower_D_corgs_ts1}{mid_lpips}{0.106}{}{1}
\resultdef{corgs/sunflower_D_corgs_ts1}{mid_mask_lpips}{0.214}{}{1}
\resultdef{corgs/sunflower_D_corgs_ts1}{mid_mask_psnr}{18.68}{}{1}
\resultdef{corgs/sunflower_D_corgs_ts1}{mid_mask_ssim}{0.655}{}{1}
\resultdef{corgs/sunflower_D_corgs_ts1}{mid_psnr}{26.11}{}{1}
\resultdef{corgs/sunflower_D_corgs_ts1}{mid_ssim}{0.865}{}{1}
\resultdef{corgs/sunflower_D_corgs_ts1}{n_dynamic}{13788}{}{1}
\resultdef{corgs/sunflower_D_corgs_ts1}{n_static}{158469}{}{1}
\resultdef{corgs/sunflower_D_corgs_ts1}{psnr}{26.55}{}{1}
\resultdef{corgs/sunflower_D_corgs_ts1}{sensor_c_neg}{0.107}{}{1}
\resultdef{corgs/sunflower_D_corgs_ts1}{sensor_c_pos}{0.106}{}{1}
\resultdef{corgs/sunflower_D_corgs_ts1}{sensor_warp_max_dev}{0.279}{}{1}
\resultdef{corgs/sunflower_D_corgs_ts1}{ssim}{0.868}{}{1}
\resultdef{corgs/sunflower_D_corgs_ts1}{train_minutes}{106}{}{1}
\resultdef{corgs/sunflower_D_corgs_ts2}{iter_ms_p50}{519}{}{1}
\resultdef{corgs/sunflower_D_corgs_ts2}{iter_ms_p95}{618}{}{1}
\resultdef{corgs/sunflower_D_corgs_ts2}{lpips}{0.086}{}{1}
\resultdef{corgs/sunflower_D_corgs_ts2}{mask_lpips}{0.179}{}{1}
\resultdef{corgs/sunflower_D_corgs_ts2}{mask_psnr}{20.03}{}{1}
\resultdef{corgs/sunflower_D_corgs_ts2}{mask_ssim}{0.721}{}{1}
\resultdef{corgs/sunflower_D_corgs_ts2}{mid_lpips}{0.095}{}{1}
\resultdef{corgs/sunflower_D_corgs_ts2}{mid_mask_lpips}{0.201}{}{1}
\resultdef{corgs/sunflower_D_corgs_ts2}{mid_mask_psnr}{19.40}{}{1}
\resultdef{corgs/sunflower_D_corgs_ts2}{mid_mask_ssim}{0.719}{}{1}
\resultdef{corgs/sunflower_D_corgs_ts2}{mid_psnr}{27.26}{}{1}
\resultdef{corgs/sunflower_D_corgs_ts2}{mid_ssim}{0.883}{}{1}
\resultdef{corgs/sunflower_D_corgs_ts2}{n_dynamic}{6987}{}{1}
\resultdef{corgs/sunflower_D_corgs_ts2}{n_static}{130424}{}{1}
\resultdef{corgs/sunflower_D_corgs_ts2}{psnr}{27.67}{}{1}
\resultdef{corgs/sunflower_D_corgs_ts2}{sensor_c_neg}{0.108}{}{1}
\resultdef{corgs/sunflower_D_corgs_ts2}{sensor_c_pos}{0.107}{}{1}
\resultdef{corgs/sunflower_D_corgs_ts2}{sensor_warp_max_dev}{0.274}{}{1}
\resultdef{corgs/sunflower_D_corgs_ts2}{ssim}{0.884}{}{1}
\resultdef{corgs/sunflower_D_corgs_ts2}{train_minutes}{224}{}{1}
\resultdef{cortsrow/sunflower_D_cortsrow_TS2w03}{iter_ms_p50}{1000}{}{1}
\resultdef{cortsrow/sunflower_D_cortsrow_TS2w03}{iter_ms_p95}{1367}{}{1}
\resultdef{cortsrow/sunflower_D_cortsrow_TS2w03}{lpips}{0.100}{}{1}
\resultdef{cortsrow/sunflower_D_cortsrow_TS2w03}{mask_lpips}{0.211}{}{1}
\resultdef{cortsrow/sunflower_D_cortsrow_TS2w03}{mask_psnr}{19.24}{}{1}
\resultdef{cortsrow/sunflower_D_cortsrow_TS2w03}{mask_ssim}{0.709}{}{1}
\resultdef{cortsrow/sunflower_D_cortsrow_TS2w03}{mid_lpips}{0.110}{}{1}
\resultdef{cortsrow/sunflower_D_cortsrow_TS2w03}{mid_mask_lpips}{0.232}{}{1}
\resultdef{cortsrow/sunflower_D_cortsrow_TS2w03}{mid_mask_psnr}{18.64}{}{1}
\resultdef{cortsrow/sunflower_D_cortsrow_TS2w03}{mid_mask_ssim}{0.706}{}{1}
\resultdef{cortsrow/sunflower_D_cortsrow_TS2w03}{mid_psnr}{26.53}{}{1}
\resultdef{cortsrow/sunflower_D_cortsrow_TS2w03}{mid_ssim}{0.881}{}{1}
\resultdef{cortsrow/sunflower_D_cortsrow_TS2w03}{n_dynamic}{4030}{}{1}
\resultdef{cortsrow/sunflower_D_cortsrow_TS2w03}{n_static}{107810}{}{1}
\resultdef{cortsrow/sunflower_D_cortsrow_TS2w03}{psnr}{27.04}{}{1}
\resultdef{cortsrow/sunflower_D_cortsrow_TS2w03}{sensor_c_neg}{0.107}{}{1}
\resultdef{cortsrow/sunflower_D_cortsrow_TS2w03}{sensor_c_pos}{0.106}{}{1}
\resultdef{cortsrow/sunflower_D_cortsrow_TS2w03}{sensor_warp_max_dev}{0.274}{}{1}
\resultdef{cortsrow/sunflower_D_cortsrow_TS2w03}{ssim}{0.883}{}{1}
\resultdef{cortsrow/sunflower_D_cortsrow_TS2w03}{train_minutes}{449}{}{1}
\resultdef{cortsrow/sunflower_D_cortsrow_TS2w03E}{iter_ms_p50}{988}{}{1}
\resultdef{cortsrow/sunflower_D_cortsrow_TS2w03E}{iter_ms_p95}{1342}{}{1}
\resultdef{cortsrow/sunflower_D_cortsrow_TS2w03E}{lpips}{0.096}{}{1}
\resultdef{cortsrow/sunflower_D_cortsrow_TS2w03E}{mask_lpips}{0.201}{}{1}
\resultdef{cortsrow/sunflower_D_cortsrow_TS2w03E}{mask_psnr}{19.63}{}{1}
\resultdef{cortsrow/sunflower_D_cortsrow_TS2w03E}{mask_ssim}{0.722}{}{1}
\resultdef{cortsrow/sunflower_D_cortsrow_TS2w03E}{mid_lpips}{0.103}{}{1}
\resultdef{cortsrow/sunflower_D_cortsrow_TS2w03E}{mid_mask_lpips}{0.220}{}{1}
\resultdef{cortsrow/sunflower_D_cortsrow_TS2w03E}{mid_mask_psnr}{18.95}{}{1}
\resultdef{cortsrow/sunflower_D_cortsrow_TS2w03E}{mid_mask_ssim}{0.715}{}{1}
\resultdef{cortsrow/sunflower_D_cortsrow_TS2w03E}{mid_psnr}{26.86}{}{1}
\resultdef{cortsrow/sunflower_D_cortsrow_TS2w03E}{mid_ssim}{0.883}{}{1}
\resultdef{cortsrow/sunflower_D_cortsrow_TS2w03E}{n_dynamic}{5026}{}{1}
\resultdef{cortsrow/sunflower_D_cortsrow_TS2w03E}{n_static}{114121}{}{1}
\resultdef{cortsrow/sunflower_D_cortsrow_TS2w03E}{psnr}{27.31}{}{1}
\resultdef{cortsrow/sunflower_D_cortsrow_TS2w03E}{sensor_c_neg}{0.107}{}{1}
\resultdef{cortsrow/sunflower_D_cortsrow_TS2w03E}{sensor_c_pos}{0.107}{}{1}
\resultdef{cortsrow/sunflower_D_cortsrow_TS2w03E}{sensor_warp_max_dev}{0.274}{}{1}
\resultdef{cortsrow/sunflower_D_cortsrow_TS2w03E}{ssim}{0.884}{}{1}
\resultdef{cortsrow/sunflower_D_cortsrow_TS2w03E}{train_minutes}{445}{}{1}
\resultdef{cortsrow/sunflower_D_cortsrow_TS2w03E_ST}{iter_ms_p50}{1306}{}{1}
\resultdef{cortsrow/sunflower_D_cortsrow_TS2w03E_ST}{iter_ms_p95}{2061}{}{1}
\resultdef{cortsrow/sunflower_D_cortsrow_TS2w03E_ST}{lpips}{0.099}{}{1}
\resultdef{cortsrow/sunflower_D_cortsrow_TS2w03E_ST}{mask_lpips}{0.215}{}{1}
\resultdef{cortsrow/sunflower_D_cortsrow_TS2w03E_ST}{mask_psnr}{19.15}{}{1}
\resultdef{cortsrow/sunflower_D_cortsrow_TS2w03E_ST}{mask_ssim}{0.708}{}{1}
\resultdef{cortsrow/sunflower_D_cortsrow_TS2w03E_ST}{mid_lpips}{0.109}{}{1}
\resultdef{cortsrow/sunflower_D_cortsrow_TS2w03E_ST}{mid_mask_lpips}{0.238}{}{1}
\resultdef{cortsrow/sunflower_D_cortsrow_TS2w03E_ST}{mid_mask_psnr}{18.50}{}{1}
\resultdef{cortsrow/sunflower_D_cortsrow_TS2w03E_ST}{mid_mask_ssim}{0.701}{}{1}
\resultdef{cortsrow/sunflower_D_cortsrow_TS2w03E_ST}{mid_psnr}{26.48}{}{1}
\resultdef{cortsrow/sunflower_D_cortsrow_TS2w03E_ST}{mid_ssim}{0.881}{}{1}
\resultdef{cortsrow/sunflower_D_cortsrow_TS2w03E_ST}{n_dynamic}{4471}{}{1}
\resultdef{cortsrow/sunflower_D_cortsrow_TS2w03E_ST}{n_static}{107922}{}{1}
\resultdef{cortsrow/sunflower_D_cortsrow_TS2w03E_ST}{psnr}{27.08}{}{1}
\resultdef{cortsrow/sunflower_D_cortsrow_TS2w03E_ST}{sensor_c_neg}{0.107}{}{1}
\resultdef{cortsrow/sunflower_D_cortsrow_TS2w03E_ST}{sensor_c_pos}{0.106}{}{1}
\resultdef{cortsrow/sunflower_D_cortsrow_TS2w03E_ST}{sensor_warp_max_dev}{0.275}{}{1}
\resultdef{cortsrow/sunflower_D_cortsrow_TS2w03E_ST}{ssim}{0.883}{}{1}
\resultdef{cortsrow/sunflower_D_cortsrow_TS2w03E_ST}{train_minutes}{571}{}{1}
\resultdef{dwin/jeep_posefix_D_dwin_T}{iter_ms_p50}{204}{}{1}
\resultdef{dwin/jeep_posefix_D_dwin_T}{iter_ms_p95}{244}{}{1}
\resultdef{dwin/jeep_posefix_D_dwin_T}{lpips}{0.063}{}{1}
\resultdef{dwin/jeep_posefix_D_dwin_T}{mask_lpips}{0.149}{}{1}
\resultdef{dwin/jeep_posefix_D_dwin_T}{mask_psnr}{23.57}{}{1}
\resultdef{dwin/jeep_posefix_D_dwin_T}{mask_ssim}{0.663}{}{1}
\resultdef{dwin/jeep_posefix_D_dwin_T}{mid_lpips}{0.075}{}{1}
\resultdef{dwin/jeep_posefix_D_dwin_T}{mid_mask_lpips}{0.179}{}{1}
\resultdef{dwin/jeep_posefix_D_dwin_T}{mid_mask_psnr}{22.48}{}{1}
\resultdef{dwin/jeep_posefix_D_dwin_T}{mid_mask_ssim}{0.626}{}{1}
\resultdef{dwin/jeep_posefix_D_dwin_T}{mid_psnr}{27.93}{}{1}
\resultdef{dwin/jeep_posefix_D_dwin_T}{mid_ssim}{0.848}{}{1}
\resultdef{dwin/jeep_posefix_D_dwin_T}{n_dynamic}{42077}{}{1}
\resultdef{dwin/jeep_posefix_D_dwin_T}{n_static}{115054}{}{1}
\resultdef{dwin/jeep_posefix_D_dwin_T}{psnr}{29.06}{}{1}
\resultdef{dwin/jeep_posefix_D_dwin_T}{sensor_c_neg}{0.101}{}{1}
\resultdef{dwin/jeep_posefix_D_dwin_T}{sensor_c_pos}{0.101}{}{1}
\resultdef{dwin/jeep_posefix_D_dwin_T}{sensor_warp_max_dev}{0.289}{}{1}
\resultdef{dwin/jeep_posefix_D_dwin_T}{ssim}{0.860}{}{1}
\resultdef{dwin/jeep_posefix_D_dwin_T}{train_minutes}{88}{}{1}
\resultdef{esh2/bird_C_bases-E-ctrl}{iter_ms_p50}{103}{24}{3}
\resultdef{esh2/bird_C_bases-E-ctrl}{iter_ms_p95}{144}{30}{3}
\resultdef{esh2/bird_C_bases-E-ctrl}{lpips}{0.063}{0.001}{3}
\resultdef{esh2/bird_C_bases-E-ctrl}{mask_lpips}{0.131}{0.002}{3}
\resultdef{esh2/bird_C_bases-E-ctrl}{mask_psnr}{25.95}{0.12}{3}
\resultdef{esh2/bird_C_bases-E-ctrl}{mask_ssim}{0.754}{0.002}{3}
\resultdef{esh2/bird_C_bases-E-ctrl}{mid_lpips}{0.070}{0.001}{3}
\resultdef{esh2/bird_C_bases-E-ctrl}{mid_mask_lpips}{0.154}{0.002}{3}
\resultdef{esh2/bird_C_bases-E-ctrl}{mid_mask_psnr}{24.56}{0.03}{3}
\resultdef{esh2/bird_C_bases-E-ctrl}{mid_mask_ssim}{0.734}{0.002}{3}
\resultdef{esh2/bird_C_bases-E-ctrl}{mid_psnr}{31.30}{0.08}{3}
\resultdef{esh2/bird_C_bases-E-ctrl}{mid_ssim}{0.894}{0.000}{3}
\resultdef{esh2/bird_C_bases-E-ctrl}{n_dynamic}{45954}{10170}{3}
\resultdef{esh2/bird_C_bases-E-ctrl}{n_static}{72262}{10773}{3}
\resultdef{esh2/bird_C_bases-E-ctrl}{psnr}{32.33}{0.01}{3}
\resultdef{esh2/bird_C_bases-E-ctrl}{ssim}{0.898}{0.000}{3}
\resultdef{esh2/bird_C_bases-E-ctrl}{tides_auc_g2s}{0.613}{0.001}{3}
\resultdef{esh2/bird_C_bases-E-ctrl}{tides_auc_s2g}{0.932}{0.002}{3}
\resultdef{esh2/bird_C_bases-E-ctrl}{tides_f1}{0.667}{0.003}{3}
\resultdef{esh2/bird_C_bases-E-ctrl}{tides_f1_off}{0.644}{0.003}{3}
\resultdef{esh2/bird_C_bases-E-ctrl}{tides_f1_on}{0.689}{0.003}{3}
\resultdef{esh2/bird_C_bases-E-ctrl}{tides_lnn}{0.306}{0.002}{3}
\resultdef{esh2/bird_C_bases-E-ctrl}{tides_ratio}{0.51}{0.01}{3}
\resultdef{esh2/bird_C_bases-E-ctrl}{train_minutes}{48}{11}{3}
\resultdef{esh2/bird_C_bases-E-det}{iter_ms_p50}{110}{28}{3}
\resultdef{esh2/bird_C_bases-E-det}{iter_ms_p95}{153}{36}{3}
\resultdef{esh2/bird_C_bases-E-det}{lpips}{0.066}{0.001}{3}
\resultdef{esh2/bird_C_bases-E-det}{mask_lpips}{0.137}{0.002}{3}
\resultdef{esh2/bird_C_bases-E-det}{mask_psnr}{25.64}{0.05}{3}
\resultdef{esh2/bird_C_bases-E-det}{mask_ssim}{0.750}{0.001}{3}
\resultdef{esh2/bird_C_bases-E-det}{mid_lpips}{0.074}{0.001}{3}
\resultdef{esh2/bird_C_bases-E-det}{mid_mask_lpips}{0.163}{0.002}{3}
\resultdef{esh2/bird_C_bases-E-det}{mid_mask_psnr}{24.26}{0.13}{3}
\resultdef{esh2/bird_C_bases-E-det}{mid_mask_ssim}{0.730}{0.003}{3}
\resultdef{esh2/bird_C_bases-E-det}{mid_psnr}{30.81}{0.14}{3}
\resultdef{esh2/bird_C_bases-E-det}{mid_ssim}{0.891}{0.001}{3}
\resultdef{esh2/bird_C_bases-E-det}{n_dynamic}{51577}{983}{3}
\resultdef{esh2/bird_C_bases-E-det}{n_static}{64135}{3790}{3}
\resultdef{esh2/bird_C_bases-E-det}{psnr}{31.85}{0.12}{3}
\resultdef{esh2/bird_C_bases-E-det}{ssim}{0.895}{0.001}{3}
\resultdef{esh2/bird_C_bases-E-det}{tides_auc_g2s}{0.596}{0.005}{3}
\resultdef{esh2/bird_C_bases-E-det}{tides_auc_s2g}{0.933}{0.002}{3}
\resultdef{esh2/bird_C_bases-E-det}{tides_f1}{0.649}{0.006}{3}
\resultdef{esh2/bird_C_bases-E-det}{tides_f1_off}{0.629}{0.006}{3}
\resultdef{esh2/bird_C_bases-E-det}{tides_f1_on}{0.670}{0.005}{3}
\resultdef{esh2/bird_C_bases-E-det}{tides_lnn}{0.315}{0.003}{3}
\resultdef{esh2/bird_C_bases-E-det}{tides_ratio}{0.48}{0.02}{3}
\resultdef{esh2/bird_C_bases-E-det}{train_minutes}{51}{13}{3}
\resultdef{esh2/bird_C_bases-E-ycc30}{iter_ms_p50}{80}{}{1}
\resultdef{esh2/bird_C_bases-E-ycc30}{iter_ms_p95}{113}{}{1}
\resultdef{esh2/bird_C_bases-E-ycc30}{lpips}{0.061}{}{1}
\resultdef{esh2/bird_C_bases-E-ycc30}{mask_lpips}{0.129}{}{1}
\resultdef{esh2/bird_C_bases-E-ycc30}{mask_psnr}{26.04}{}{1}
\resultdef{esh2/bird_C_bases-E-ycc30}{mask_ssim}{0.756}{}{1}
\resultdef{esh2/bird_C_bases-E-ycc30}{mid_lpips}{0.069}{}{1}
\resultdef{esh2/bird_C_bases-E-ycc30}{mid_mask_lpips}{0.153}{}{1}
\resultdef{esh2/bird_C_bases-E-ycc30}{mid_mask_psnr}{24.58}{}{1}
\resultdef{esh2/bird_C_bases-E-ycc30}{mid_mask_ssim}{0.735}{}{1}
\resultdef{esh2/bird_C_bases-E-ycc30}{mid_psnr}{31.23}{}{1}
\resultdef{esh2/bird_C_bases-E-ycc30}{mid_ssim}{0.893}{}{1}
\resultdef{esh2/bird_C_bases-E-ycc30}{n_dynamic}{57152}{}{1}
\resultdef{esh2/bird_C_bases-E-ycc30}{n_static}{51996}{}{1}
\resultdef{esh2/bird_C_bases-E-ycc30}{psnr}{32.32}{}{1}
\resultdef{esh2/bird_C_bases-E-ycc30}{ssim}{0.897}{}{1}
\resultdef{esh2/bird_C_bases-E-ycc30}{tides_auc_g2s}{0.612}{}{1}
\resultdef{esh2/bird_C_bases-E-ycc30}{tides_auc_s2g}{0.936}{}{1}
\resultdef{esh2/bird_C_bases-E-ycc30}{tides_f1}{0.665}{}{1}
\resultdef{esh2/bird_C_bases-E-ycc30}{tides_f1_off}{0.645}{}{1}
\resultdef{esh2/bird_C_bases-E-ycc30}{tides_f1_on}{0.686}{}{1}
\resultdef{esh2/bird_C_bases-E-ycc30}{tides_lnn}{0.305}{}{1}
\resultdef{esh2/bird_C_bases-E-ycc30}{tides_ratio}{0.50}{}{1}
\resultdef{esh2/bird_C_bases-E-ycc30}{train_minutes}{37}{}{1}
\resultdef{esh2/bird_C_bases-E-ycc30Det}{iter_ms_p50}{83}{}{1}
\resultdef{esh2/bird_C_bases-E-ycc30Det}{iter_ms_p95}{116}{}{1}
\resultdef{esh2/bird_C_bases-E-ycc30Det}{lpips}{0.065}{}{1}
\resultdef{esh2/bird_C_bases-E-ycc30Det}{mask_lpips}{0.133}{}{1}
\resultdef{esh2/bird_C_bases-E-ycc30Det}{mask_psnr}{25.78}{}{1}
\resultdef{esh2/bird_C_bases-E-ycc30Det}{mask_ssim}{0.753}{}{1}
\resultdef{esh2/bird_C_bases-E-ycc30Det}{mid_lpips}{0.072}{}{1}
\resultdef{esh2/bird_C_bases-E-ycc30Det}{mid_mask_lpips}{0.155}{}{1}
\resultdef{esh2/bird_C_bases-E-ycc30Det}{mid_mask_psnr}{24.45}{}{1}
\resultdef{esh2/bird_C_bases-E-ycc30Det}{mid_mask_ssim}{0.733}{}{1}
\resultdef{esh2/bird_C_bases-E-ycc30Det}{mid_psnr}{30.87}{}{1}
\resultdef{esh2/bird_C_bases-E-ycc30Det}{mid_ssim}{0.891}{}{1}
\resultdef{esh2/bird_C_bases-E-ycc30Det}{n_dynamic}{54167}{}{1}
\resultdef{esh2/bird_C_bases-E-ycc30Det}{n_static}{60878}{}{1}
\resultdef{esh2/bird_C_bases-E-ycc30Det}{psnr}{31.86}{}{1}
\resultdef{esh2/bird_C_bases-E-ycc30Det}{ssim}{0.895}{}{1}
\resultdef{esh2/bird_C_bases-E-ycc30Det}{tides_auc_g2s}{0.600}{}{1}
\resultdef{esh2/bird_C_bases-E-ycc30Det}{tides_auc_s2g}{0.933}{}{1}
\resultdef{esh2/bird_C_bases-E-ycc30Det}{tides_f1}{0.652}{}{1}
\resultdef{esh2/bird_C_bases-E-ycc30Det}{tides_f1_off}{0.632}{}{1}
\resultdef{esh2/bird_C_bases-E-ycc30Det}{tides_f1_on}{0.672}{}{1}
\resultdef{esh2/bird_C_bases-E-ycc30Det}{tides_lnn}{0.313}{}{1}
\resultdef{esh2/bird_C_bases-E-ycc30Det}{tides_ratio}{0.48}{}{1}
\resultdef{esh2/bird_C_bases-E-ycc30Det}{train_minutes}{38}{}{1}
\resultdef{esh2/bird_C_bases-E-ycc31}{iter_ms_p50}{125}{}{1}
\resultdef{esh2/bird_C_bases-E-ycc31}{iter_ms_p95}{183}{}{1}
\resultdef{esh2/bird_C_bases-E-ycc31}{lpips}{0.062}{}{1}
\resultdef{esh2/bird_C_bases-E-ycc31}{mask_lpips}{0.129}{}{1}
\resultdef{esh2/bird_C_bases-E-ycc31}{mask_psnr}{26.06}{}{1}
\resultdef{esh2/bird_C_bases-E-ycc31}{mask_ssim}{0.755}{}{1}
\resultdef{esh2/bird_C_bases-E-ycc31}{mid_lpips}{0.071}{}{1}
\resultdef{esh2/bird_C_bases-E-ycc31}{mid_mask_lpips}{0.153}{}{1}
\resultdef{esh2/bird_C_bases-E-ycc31}{mid_mask_psnr}{24.57}{}{1}
\resultdef{esh2/bird_C_bases-E-ycc31}{mid_mask_ssim}{0.733}{}{1}
\resultdef{esh2/bird_C_bases-E-ycc31}{mid_psnr}{31.14}{}{1}
\resultdef{esh2/bird_C_bases-E-ycc31}{mid_ssim}{0.893}{}{1}
\resultdef{esh2/bird_C_bases-E-ycc31}{n_dynamic}{37621}{}{1}
\resultdef{esh2/bird_C_bases-E-ycc31}{n_static}{58793}{}{1}
\resultdef{esh2/bird_C_bases-E-ycc31}{psnr}{32.28}{}{1}
\resultdef{esh2/bird_C_bases-E-ycc31}{ssim}{0.897}{}{1}
\resultdef{esh2/bird_C_bases-E-ycc31}{tides_auc_g2s}{0.612}{}{1}
\resultdef{esh2/bird_C_bases-E-ycc31}{tides_auc_s2g}{0.936}{}{1}
\resultdef{esh2/bird_C_bases-E-ycc31}{tides_f1}{0.666}{}{1}
\resultdef{esh2/bird_C_bases-E-ycc31}{tides_f1_off}{0.645}{}{1}
\resultdef{esh2/bird_C_bases-E-ycc31}{tides_f1_on}{0.688}{}{1}
\resultdef{esh2/bird_C_bases-E-ycc31}{tides_lnn}{0.305}{}{1}
\resultdef{esh2/bird_C_bases-E-ycc31}{tides_ratio}{0.50}{}{1}
\resultdef{esh2/bird_C_bases-E-ycc31}{train_minutes}{59}{}{1}
\resultdef{esh2/bird_C_bases-E-ycc31Det}{iter_ms_p50}{82}{}{1}
\resultdef{esh2/bird_C_bases-E-ycc31Det}{iter_ms_p95}{115}{}{1}
\resultdef{esh2/bird_C_bases-E-ycc31Det}{lpips}{0.065}{}{1}
\resultdef{esh2/bird_C_bases-E-ycc31Det}{mask_lpips}{0.137}{}{1}
\resultdef{esh2/bird_C_bases-E-ycc31Det}{mask_psnr}{25.63}{}{1}
\resultdef{esh2/bird_C_bases-E-ycc31Det}{mask_ssim}{0.752}{}{1}
\resultdef{esh2/bird_C_bases-E-ycc31Det}{mid_lpips}{0.073}{}{1}
\resultdef{esh2/bird_C_bases-E-ycc31Det}{mid_mask_lpips}{0.162}{}{1}
\resultdef{esh2/bird_C_bases-E-ycc31Det}{mid_mask_psnr}{24.22}{}{1}
\resultdef{esh2/bird_C_bases-E-ycc31Det}{mid_mask_ssim}{0.731}{}{1}
\resultdef{esh2/bird_C_bases-E-ycc31Det}{mid_psnr}{30.82}{}{1}
\resultdef{esh2/bird_C_bases-E-ycc31Det}{mid_ssim}{0.892}{}{1}
\resultdef{esh2/bird_C_bases-E-ycc31Det}{n_dynamic}{68575}{}{1}
\resultdef{esh2/bird_C_bases-E-ycc31Det}{n_static}{60538}{}{1}
\resultdef{esh2/bird_C_bases-E-ycc31Det}{psnr}{31.86}{}{1}
\resultdef{esh2/bird_C_bases-E-ycc31Det}{ssim}{0.896}{}{1}
\resultdef{esh2/bird_C_bases-E-ycc31Det}{tides_auc_g2s}{0.592}{}{1}
\resultdef{esh2/bird_C_bases-E-ycc31Det}{tides_auc_s2g}{0.936}{}{1}
\resultdef{esh2/bird_C_bases-E-ycc31Det}{tides_f1}{0.648}{}{1}
\resultdef{esh2/bird_C_bases-E-ycc31Det}{tides_f1_off}{0.628}{}{1}
\resultdef{esh2/bird_C_bases-E-ycc31Det}{tides_f1_on}{0.667}{}{1}
\resultdef{esh2/bird_C_bases-E-ycc31Det}{tides_lnn}{0.315}{}{1}
\resultdef{esh2/bird_C_bases-E-ycc31Det}{tides_ratio}{0.47}{}{1}
\resultdef{esh2/bird_C_bases-E-ycc31Det}{train_minutes}{38}{}{1}
\resultdef{esh2/bird_C_bases-E-ycc31dc}{iter_ms_p50}{80}{}{1}
\resultdef{esh2/bird_C_bases-E-ycc31dc}{iter_ms_p95}{113}{}{1}
\resultdef{esh2/bird_C_bases-E-ycc31dc}{lpips}{0.064}{}{1}
\resultdef{esh2/bird_C_bases-E-ycc31dc}{mask_lpips}{0.132}{}{1}
\resultdef{esh2/bird_C_bases-E-ycc31dc}{mask_psnr}{25.90}{}{1}
\resultdef{esh2/bird_C_bases-E-ycc31dc}{mask_ssim}{0.751}{}{1}
\resultdef{esh2/bird_C_bases-E-ycc31dc}{mid_lpips}{0.071}{}{1}
\resultdef{esh2/bird_C_bases-E-ycc31dc}{mid_mask_lpips}{0.155}{}{1}
\resultdef{esh2/bird_C_bases-E-ycc31dc}{mid_mask_psnr}{24.57}{}{1}
\resultdef{esh2/bird_C_bases-E-ycc31dc}{mid_mask_ssim}{0.731}{}{1}
\resultdef{esh2/bird_C_bases-E-ycc31dc}{mid_psnr}{31.08}{}{1}
\resultdef{esh2/bird_C_bases-E-ycc31dc}{mid_ssim}{0.891}{}{1}
\resultdef{esh2/bird_C_bases-E-ycc31dc}{n_dynamic}{47210}{}{1}
\resultdef{esh2/bird_C_bases-E-ycc31dc}{n_static}{59738}{}{1}
\resultdef{esh2/bird_C_bases-E-ycc31dc}{psnr}{32.09}{}{1}
\resultdef{esh2/bird_C_bases-E-ycc31dc}{ssim}{0.896}{}{1}
\resultdef{esh2/bird_C_bases-E-ycc31dc}{tides_auc_g2s}{0.605}{}{1}
\resultdef{esh2/bird_C_bases-E-ycc31dc}{tides_auc_s2g}{0.933}{}{1}
\resultdef{esh2/bird_C_bases-E-ycc31dc}{tides_f1}{0.660}{}{1}
\resultdef{esh2/bird_C_bases-E-ycc31dc}{tides_f1_off}{0.640}{}{1}
\resultdef{esh2/bird_C_bases-E-ycc31dc}{tides_f1_on}{0.681}{}{1}
\resultdef{esh2/bird_C_bases-E-ycc31dc}{tides_lnn}{0.310}{}{1}
\resultdef{esh2/bird_C_bases-E-ycc31dc}{tides_ratio}{0.49}{}{1}
\resultdef{esh2/bird_C_bases-E-ycc31dc}{train_minutes}{37}{}{1}
\resultdef{esh2/bird_C_bases-E-ycc33}{iter_ms_p50}{124}{}{1}
\resultdef{esh2/bird_C_bases-E-ycc33}{iter_ms_p95}{171}{}{1}
\resultdef{esh2/bird_C_bases-E-ycc33}{lpips}{0.063}{}{1}
\resultdef{esh2/bird_C_bases-E-ycc33}{mask_lpips}{0.133}{}{1}
\resultdef{esh2/bird_C_bases-E-ycc33}{mask_psnr}{25.97}{}{1}
\resultdef{esh2/bird_C_bases-E-ycc33}{mask_ssim}{0.754}{}{1}
\resultdef{esh2/bird_C_bases-E-ycc33}{mid_lpips}{0.071}{}{1}
\resultdef{esh2/bird_C_bases-E-ycc33}{mid_mask_lpips}{0.156}{}{1}
\resultdef{esh2/bird_C_bases-E-ycc33}{mid_mask_psnr}{24.50}{}{1}
\resultdef{esh2/bird_C_bases-E-ycc33}{mid_mask_ssim}{0.731}{}{1}
\resultdef{esh2/bird_C_bases-E-ycc33}{mid_psnr}{31.19}{}{1}
\resultdef{esh2/bird_C_bases-E-ycc33}{mid_ssim}{0.893}{}{1}
\resultdef{esh2/bird_C_bases-E-ycc33}{n_dynamic}{41597}{}{1}
\resultdef{esh2/bird_C_bases-E-ycc33}{n_static}{74801}{}{1}
\resultdef{esh2/bird_C_bases-E-ycc33}{psnr}{32.29}{}{1}
\resultdef{esh2/bird_C_bases-E-ycc33}{ssim}{0.897}{}{1}
\resultdef{esh2/bird_C_bases-E-ycc33}{tides_auc_g2s}{0.615}{}{1}
\resultdef{esh2/bird_C_bases-E-ycc33}{tides_auc_s2g}{0.936}{}{1}
\resultdef{esh2/bird_C_bases-E-ycc33}{tides_f1}{0.669}{}{1}
\resultdef{esh2/bird_C_bases-E-ycc33}{tides_f1_off}{0.647}{}{1}
\resultdef{esh2/bird_C_bases-E-ycc33}{tides_f1_on}{0.691}{}{1}
\resultdef{esh2/bird_C_bases-E-ycc33}{tides_lnn}{0.304}{}{1}
\resultdef{esh2/bird_C_bases-E-ycc33}{tides_ratio}{0.51}{}{1}
\resultdef{esh2/bird_C_bases-E-ycc33}{train_minutes}{58}{}{1}
\resultdef{esh2/excavator_C_bases-E-ctrl}{iter_ms_p50}{115}{29}{3}
\resultdef{esh2/excavator_C_bases-E-ctrl}{iter_ms_p95}{158}{37}{3}
\resultdef{esh2/excavator_C_bases-E-ctrl}{lpips}{0.092}{0.002}{3}
\resultdef{esh2/excavator_C_bases-E-ctrl}{mask_lpips}{0.131}{0.002}{3}
\resultdef{esh2/excavator_C_bases-E-ctrl}{mask_psnr}{26.58}{0.10}{3}
\resultdef{esh2/excavator_C_bases-E-ctrl}{mask_ssim}{0.798}{0.002}{3}
\resultdef{esh2/excavator_C_bases-E-ctrl}{mid_lpips}{0.104}{0.002}{3}
\resultdef{esh2/excavator_C_bases-E-ctrl}{mid_mask_lpips}{0.152}{0.002}{3}
\resultdef{esh2/excavator_C_bases-E-ctrl}{mid_mask_psnr}{25.39}{0.01}{3}
\resultdef{esh2/excavator_C_bases-E-ctrl}{mid_mask_ssim}{0.775}{0.003}{3}
\resultdef{esh2/excavator_C_bases-E-ctrl}{mid_psnr}{30.43}{0.03}{3}
\resultdef{esh2/excavator_C_bases-E-ctrl}{mid_ssim}{0.906}{0.001}{3}
\resultdef{esh2/excavator_C_bases-E-ctrl}{n_dynamic}{37678}{5213}{3}
\resultdef{esh2/excavator_C_bases-E-ctrl}{n_static}{44259}{4592}{3}
\resultdef{esh2/excavator_C_bases-E-ctrl}{psnr}{31.44}{0.10}{3}
\resultdef{esh2/excavator_C_bases-E-ctrl}{ssim}{0.913}{0.001}{3}
\resultdef{esh2/excavator_C_bases-E-ctrl}{tides_auc_g2s}{0.594}{0.002}{3}
\resultdef{esh2/excavator_C_bases-E-ctrl}{tides_auc_s2g}{0.890}{0.005}{3}
\resultdef{esh2/excavator_C_bases-E-ctrl}{tides_f1}{0.627}{0.003}{3}
\resultdef{esh2/excavator_C_bases-E-ctrl}{tides_f1_off}{0.626}{0.003}{3}
\resultdef{esh2/excavator_C_bases-E-ctrl}{tides_f1_on}{0.629}{0.004}{3}
\resultdef{esh2/excavator_C_bases-E-ctrl}{tides_lnn}{0.350}{0.001}{3}
\resultdef{esh2/excavator_C_bases-E-ctrl}{tides_ratio}{0.48}{0.02}{3}
\resultdef{esh2/excavator_C_bases-E-ctrl}{train_minutes}{53}{13}{3}
\resultdef{esh2/excavator_C_bases-E-det}{iter_ms_p50}{123}{32}{3}
\resultdef{esh2/excavator_C_bases-E-det}{iter_ms_p95}{170}{44}{3}
\resultdef{esh2/excavator_C_bases-E-det}{lpips}{0.096}{0.001}{3}
\resultdef{esh2/excavator_C_bases-E-det}{mask_lpips}{0.137}{0.001}{3}
\resultdef{esh2/excavator_C_bases-E-det}{mask_psnr}{26.36}{0.05}{3}
\resultdef{esh2/excavator_C_bases-E-det}{mask_ssim}{0.795}{0.001}{3}
\resultdef{esh2/excavator_C_bases-E-det}{mid_lpips}{0.109}{0.002}{3}
\resultdef{esh2/excavator_C_bases-E-det}{mid_mask_lpips}{0.158}{0.001}{3}
\resultdef{esh2/excavator_C_bases-E-det}{mid_mask_psnr}{25.24}{0.06}{3}
\resultdef{esh2/excavator_C_bases-E-det}{mid_mask_ssim}{0.773}{0.000}{3}
\resultdef{esh2/excavator_C_bases-E-det}{mid_psnr}{30.20}{0.02}{3}
\resultdef{esh2/excavator_C_bases-E-det}{mid_ssim}{0.904}{0.000}{3}
\resultdef{esh2/excavator_C_bases-E-det}{n_dynamic}{36215}{1927}{3}
\resultdef{esh2/excavator_C_bases-E-det}{n_static}{52189}{1630}{3}
\resultdef{esh2/excavator_C_bases-E-det}{psnr}{31.16}{0.03}{3}
\resultdef{esh2/excavator_C_bases-E-det}{ssim}{0.911}{0.000}{3}
\resultdef{esh2/excavator_C_bases-E-det}{tides_auc_g2s}{0.589}{0.003}{3}
\resultdef{esh2/excavator_C_bases-E-det}{tides_auc_s2g}{0.880}{0.002}{3}
\resultdef{esh2/excavator_C_bases-E-det}{tides_f1}{0.618}{0.001}{3}
\resultdef{esh2/excavator_C_bases-E-det}{tides_f1_off}{0.618}{0.002}{3}
\resultdef{esh2/excavator_C_bases-E-det}{tides_f1_on}{0.619}{0.002}{3}
\resultdef{esh2/excavator_C_bases-E-det}{tides_lnn}{0.358}{0.000}{3}
\resultdef{esh2/excavator_C_bases-E-det}{tides_ratio}{0.49}{0.01}{3}
\resultdef{esh2/excavator_C_bases-E-det}{train_minutes}{56}{14}{3}
\resultdef{esh2/excavator_C_bases-E-ycc30}{iter_ms_p50}{86}{}{1}
\resultdef{esh2/excavator_C_bases-E-ycc30}{iter_ms_p95}{120}{}{1}
\resultdef{esh2/excavator_C_bases-E-ycc30}{lpips}{0.092}{}{1}
\resultdef{esh2/excavator_C_bases-E-ycc30}{mask_lpips}{0.131}{}{1}
\resultdef{esh2/excavator_C_bases-E-ycc30}{mask_psnr}{26.58}{}{1}
\resultdef{esh2/excavator_C_bases-E-ycc30}{mask_ssim}{0.798}{}{1}
\resultdef{esh2/excavator_C_bases-E-ycc30}{mid_lpips}{0.105}{}{1}
\resultdef{esh2/excavator_C_bases-E-ycc30}{mid_mask_lpips}{0.153}{}{1}
\resultdef{esh2/excavator_C_bases-E-ycc30}{mid_mask_psnr}{25.43}{}{1}
\resultdef{esh2/excavator_C_bases-E-ycc30}{mid_mask_ssim}{0.775}{}{1}
\resultdef{esh2/excavator_C_bases-E-ycc30}{mid_psnr}{30.46}{}{1}
\resultdef{esh2/excavator_C_bases-E-ycc30}{mid_ssim}{0.906}{}{1}
\resultdef{esh2/excavator_C_bases-E-ycc30}{n_dynamic}{37110}{}{1}
\resultdef{esh2/excavator_C_bases-E-ycc30}{n_static}{45866}{}{1}
\resultdef{esh2/excavator_C_bases-E-ycc30}{psnr}{31.47}{}{1}
\resultdef{esh2/excavator_C_bases-E-ycc30}{ssim}{0.913}{}{1}
\resultdef{esh2/excavator_C_bases-E-ycc30}{tides_auc_g2s}{0.599}{}{1}
\resultdef{esh2/excavator_C_bases-E-ycc30}{tides_auc_s2g}{0.894}{}{1}
\resultdef{esh2/excavator_C_bases-E-ycc30}{tides_f1}{0.633}{}{1}
\resultdef{esh2/excavator_C_bases-E-ycc30}{tides_f1_off}{0.633}{}{1}
\resultdef{esh2/excavator_C_bases-E-ycc30}{tides_f1_on}{0.634}{}{1}
\resultdef{esh2/excavator_C_bases-E-ycc30}{tides_lnn}{0.345}{}{1}
\resultdef{esh2/excavator_C_bases-E-ycc30}{tides_ratio}{0.48}{}{1}
\resultdef{esh2/excavator_C_bases-E-ycc30}{train_minutes}{40}{}{1}
\resultdef{esh2/excavator_C_bases-E-ycc30Det}{iter_ms_p50}{150}{}{1}
\resultdef{esh2/excavator_C_bases-E-ycc30Det}{iter_ms_p95}{205}{}{1}
\resultdef{esh2/excavator_C_bases-E-ycc30Det}{lpips}{0.097}{}{1}
\resultdef{esh2/excavator_C_bases-E-ycc30Det}{mask_lpips}{0.138}{}{1}
\resultdef{esh2/excavator_C_bases-E-ycc30Det}{mask_psnr}{26.43}{}{1}
\resultdef{esh2/excavator_C_bases-E-ycc30Det}{mask_ssim}{0.797}{}{1}
\resultdef{esh2/excavator_C_bases-E-ycc30Det}{mid_lpips}{0.109}{}{1}
\resultdef{esh2/excavator_C_bases-E-ycc30Det}{mid_mask_lpips}{0.158}{}{1}
\resultdef{esh2/excavator_C_bases-E-ycc30Det}{mid_mask_psnr}{25.20}{}{1}
\resultdef{esh2/excavator_C_bases-E-ycc30Det}{mid_mask_ssim}{0.774}{}{1}
\resultdef{esh2/excavator_C_bases-E-ycc30Det}{mid_psnr}{30.14}{}{1}
\resultdef{esh2/excavator_C_bases-E-ycc30Det}{mid_ssim}{0.904}{}{1}
\resultdef{esh2/excavator_C_bases-E-ycc30Det}{n_dynamic}{38870}{}{1}
\resultdef{esh2/excavator_C_bases-E-ycc30Det}{n_static}{52655}{}{1}
\resultdef{esh2/excavator_C_bases-E-ycc30Det}{psnr}{31.17}{}{1}
\resultdef{esh2/excavator_C_bases-E-ycc30Det}{ssim}{0.911}{}{1}
\resultdef{esh2/excavator_C_bases-E-ycc30Det}{tides_auc_g2s}{0.586}{}{1}
\resultdef{esh2/excavator_C_bases-E-ycc30Det}{tides_auc_s2g}{0.887}{}{1}
\resultdef{esh2/excavator_C_bases-E-ycc30Det}{tides_f1}{0.617}{}{1}
\resultdef{esh2/excavator_C_bases-E-ycc30Det}{tides_f1_off}{0.615}{}{1}
\resultdef{esh2/excavator_C_bases-E-ycc30Det}{tides_f1_on}{0.618}{}{1}
\resultdef{esh2/excavator_C_bases-E-ycc30Det}{tides_lnn}{0.356}{}{1}
\resultdef{esh2/excavator_C_bases-E-ycc30Det}{tides_ratio}{0.47}{}{1}
\resultdef{esh2/excavator_C_bases-E-ycc30Det}{train_minutes}{68}{}{1}
\resultdef{esh2/excavator_C_bases-E-ycc31}{iter_ms_p50}{83}{}{1}
\resultdef{esh2/excavator_C_bases-E-ycc31}{iter_ms_p95}{116}{}{1}
\resultdef{esh2/excavator_C_bases-E-ycc31}{lpips}{0.092}{}{1}
\resultdef{esh2/excavator_C_bases-E-ycc31}{mask_lpips}{0.130}{}{1}
\resultdef{esh2/excavator_C_bases-E-ycc31}{mask_psnr}{26.76}{}{1}
\resultdef{esh2/excavator_C_bases-E-ycc31}{mask_ssim}{0.803}{}{1}
\resultdef{esh2/excavator_C_bases-E-ycc31}{mid_lpips}{0.105}{}{1}
\resultdef{esh2/excavator_C_bases-E-ycc31}{mid_mask_lpips}{0.152}{}{1}
\resultdef{esh2/excavator_C_bases-E-ycc31}{mid_mask_psnr}{25.60}{}{1}
\resultdef{esh2/excavator_C_bases-E-ycc31}{mid_mask_ssim}{0.783}{}{1}
\resultdef{esh2/excavator_C_bases-E-ycc31}{mid_psnr}{30.58}{}{1}
\resultdef{esh2/excavator_C_bases-E-ycc31}{mid_ssim}{0.908}{}{1}
\resultdef{esh2/excavator_C_bases-E-ycc31}{n_dynamic}{29271}{}{1}
\resultdef{esh2/excavator_C_bases-E-ycc31}{n_static}{53634}{}{1}
\resultdef{esh2/excavator_C_bases-E-ycc31}{psnr}{31.60}{}{1}
\resultdef{esh2/excavator_C_bases-E-ycc31}{ssim}{0.915}{}{1}
\resultdef{esh2/excavator_C_bases-E-ycc31}{tides_auc_g2s}{0.598}{}{1}
\resultdef{esh2/excavator_C_bases-E-ycc31}{tides_auc_s2g}{0.895}{}{1}
\resultdef{esh2/excavator_C_bases-E-ycc31}{tides_f1}{0.635}{}{1}
\resultdef{esh2/excavator_C_bases-E-ycc31}{tides_f1_off}{0.634}{}{1}
\resultdef{esh2/excavator_C_bases-E-ycc31}{tides_f1_on}{0.637}{}{1}
\resultdef{esh2/excavator_C_bases-E-ycc31}{tides_lnn}{0.345}{}{1}
\resultdef{esh2/excavator_C_bases-E-ycc31}{tides_ratio}{0.48}{}{1}
\resultdef{esh2/excavator_C_bases-E-ycc31}{train_minutes}{39}{}{1}
\resultdef{esh2/excavator_C_bases-E-ycc31Det}{iter_ms_p50}{148}{}{1}
\resultdef{esh2/excavator_C_bases-E-ycc31Det}{iter_ms_p95}{209}{}{1}
\resultdef{esh2/excavator_C_bases-E-ycc31Det}{lpips}{0.096}{}{1}
\resultdef{esh2/excavator_C_bases-E-ycc31Det}{mask_lpips}{0.138}{}{1}
\resultdef{esh2/excavator_C_bases-E-ycc31Det}{mask_psnr}{26.37}{}{1}
\resultdef{esh2/excavator_C_bases-E-ycc31Det}{mask_ssim}{0.797}{}{1}
\resultdef{esh2/excavator_C_bases-E-ycc31Det}{mid_lpips}{0.107}{}{1}
\resultdef{esh2/excavator_C_bases-E-ycc31Det}{mid_mask_lpips}{0.156}{}{1}
\resultdef{esh2/excavator_C_bases-E-ycc31Det}{mid_mask_psnr}{25.36}{}{1}
\resultdef{esh2/excavator_C_bases-E-ycc31Det}{mid_mask_ssim}{0.778}{}{1}
\resultdef{esh2/excavator_C_bases-E-ycc31Det}{mid_psnr}{30.28}{}{1}
\resultdef{esh2/excavator_C_bases-E-ycc31Det}{mid_ssim}{0.906}{}{1}
\resultdef{esh2/excavator_C_bases-E-ycc31Det}{n_dynamic}{33887}{}{1}
\resultdef{esh2/excavator_C_bases-E-ycc31Det}{n_static}{55329}{}{1}
\resultdef{esh2/excavator_C_bases-E-ycc31Det}{psnr}{31.13}{}{1}
\resultdef{esh2/excavator_C_bases-E-ycc31Det}{ssim}{0.912}{}{1}
\resultdef{esh2/excavator_C_bases-E-ycc31Det}{tides_auc_g2s}{0.589}{}{1}
\resultdef{esh2/excavator_C_bases-E-ycc31Det}{tides_auc_s2g}{0.875}{}{1}
\resultdef{esh2/excavator_C_bases-E-ycc31Det}{tides_f1}{0.619}{}{1}
\resultdef{esh2/excavator_C_bases-E-ycc31Det}{tides_f1_off}{0.618}{}{1}
\resultdef{esh2/excavator_C_bases-E-ycc31Det}{tides_f1_on}{0.619}{}{1}
\resultdef{esh2/excavator_C_bases-E-ycc31Det}{tides_lnn}{0.361}{}{1}
\resultdef{esh2/excavator_C_bases-E-ycc31Det}{tides_ratio}{0.49}{}{1}
\resultdef{esh2/excavator_C_bases-E-ycc31Det}{train_minutes}{68}{}{1}
\resultdef{esh2/excavator_C_bases-E-ycc31dc}{iter_ms_p50}{85}{}{1}
\resultdef{esh2/excavator_C_bases-E-ycc31dc}{iter_ms_p95}{119}{}{1}
\resultdef{esh2/excavator_C_bases-E-ycc31dc}{lpips}{0.094}{}{1}
\resultdef{esh2/excavator_C_bases-E-ycc31dc}{mask_lpips}{0.133}{}{1}
\resultdef{esh2/excavator_C_bases-E-ycc31dc}{mask_psnr}{26.58}{}{1}
\resultdef{esh2/excavator_C_bases-E-ycc31dc}{mask_ssim}{0.798}{}{1}
\resultdef{esh2/excavator_C_bases-E-ycc31dc}{mid_lpips}{0.108}{}{1}
\resultdef{esh2/excavator_C_bases-E-ycc31dc}{mid_mask_lpips}{0.156}{}{1}
\resultdef{esh2/excavator_C_bases-E-ycc31dc}{mid_mask_psnr}{25.44}{}{1}
\resultdef{esh2/excavator_C_bases-E-ycc31dc}{mid_mask_ssim}{0.777}{}{1}
\resultdef{esh2/excavator_C_bases-E-ycc31dc}{mid_psnr}{30.41}{}{1}
\resultdef{esh2/excavator_C_bases-E-ycc31dc}{mid_ssim}{0.905}{}{1}
\resultdef{esh2/excavator_C_bases-E-ycc31dc}{n_dynamic}{35687}{}{1}
\resultdef{esh2/excavator_C_bases-E-ycc31dc}{n_static}{51198}{}{1}
\resultdef{esh2/excavator_C_bases-E-ycc31dc}{psnr}{31.36}{}{1}
\resultdef{esh2/excavator_C_bases-E-ycc31dc}{ssim}{0.913}{}{1}
\resultdef{esh2/excavator_C_bases-E-ycc31dc}{tides_auc_g2s}{0.590}{}{1}
\resultdef{esh2/excavator_C_bases-E-ycc31dc}{tides_auc_s2g}{0.887}{}{1}
\resultdef{esh2/excavator_C_bases-E-ycc31dc}{tides_f1}{0.624}{}{1}
\resultdef{esh2/excavator_C_bases-E-ycc31dc}{tides_f1_off}{0.624}{}{1}
\resultdef{esh2/excavator_C_bases-E-ycc31dc}{tides_f1_on}{0.624}{}{1}
\resultdef{esh2/excavator_C_bases-E-ycc31dc}{tides_lnn}{0.353}{}{1}
\resultdef{esh2/excavator_C_bases-E-ycc31dc}{tides_ratio}{0.48}{}{1}
\resultdef{esh2/excavator_C_bases-E-ycc31dc}{train_minutes}{40}{}{1}
\resultdef{esh2/excavator_C_bases-E-ycc33}{iter_ms_p50}{139}{}{1}
\resultdef{esh2/excavator_C_bases-E-ycc33}{iter_ms_p95}{185}{}{1}
\resultdef{esh2/excavator_C_bases-E-ycc33}{lpips}{0.091}{}{1}
\resultdef{esh2/excavator_C_bases-E-ycc33}{mask_lpips}{0.130}{}{1}
\resultdef{esh2/excavator_C_bases-E-ycc33}{mask_psnr}{26.69}{}{1}
\resultdef{esh2/excavator_C_bases-E-ycc33}{mask_ssim}{0.801}{}{1}
\resultdef{esh2/excavator_C_bases-E-ycc33}{mid_lpips}{0.105}{}{1}
\resultdef{esh2/excavator_C_bases-E-ycc33}{mid_mask_lpips}{0.154}{}{1}
\resultdef{esh2/excavator_C_bases-E-ycc33}{mid_mask_psnr}{25.46}{}{1}
\resultdef{esh2/excavator_C_bases-E-ycc33}{mid_mask_ssim}{0.778}{}{1}
\resultdef{esh2/excavator_C_bases-E-ycc33}{mid_psnr}{30.51}{}{1}
\resultdef{esh2/excavator_C_bases-E-ycc33}{mid_ssim}{0.906}{}{1}
\resultdef{esh2/excavator_C_bases-E-ycc33}{n_dynamic}{37245}{}{1}
\resultdef{esh2/excavator_C_bases-E-ycc33}{n_static}{49310}{}{1}
\resultdef{esh2/excavator_C_bases-E-ycc33}{psnr}{31.58}{}{1}
\resultdef{esh2/excavator_C_bases-E-ycc33}{ssim}{0.914}{}{1}
\resultdef{esh2/excavator_C_bases-E-ycc33}{tides_auc_g2s}{0.596}{}{1}
\resultdef{esh2/excavator_C_bases-E-ycc33}{tides_auc_s2g}{0.893}{}{1}
\resultdef{esh2/excavator_C_bases-E-ycc33}{tides_f1}{0.632}{}{1}
\resultdef{esh2/excavator_C_bases-E-ycc33}{tides_f1_off}{0.631}{}{1}
\resultdef{esh2/excavator_C_bases-E-ycc33}{tides_f1_on}{0.632}{}{1}
\resultdef{esh2/excavator_C_bases-E-ycc33}{tides_lnn}{0.347}{}{1}
\resultdef{esh2/excavator_C_bases-E-ycc33}{tides_ratio}{0.48}{}{1}
\resultdef{esh2/excavator_C_bases-E-ycc33}{train_minutes}{64}{}{1}
\resultdef{evapp/bird_C_evapp-G}{iter_ms_p50}{467}{}{1}
\resultdef{evapp/bird_C_evapp-G}{iter_ms_p95}{855}{}{1}
\resultdef{evapp/bird_C_evapp-G}{lpips}{0.057}{}{1}
\resultdef{evapp/bird_C_evapp-G}{mask_lpips}{0.121}{}{1}
\resultdef{evapp/bird_C_evapp-G}{mask_psnr}{26.02}{}{1}
\resultdef{evapp/bird_C_evapp-G}{mask_ssim}{0.739}{}{1}
\resultdef{evapp/bird_C_evapp-G}{mid_lpips}{0.067}{}{1}
\resultdef{evapp/bird_C_evapp-G}{mid_mask_lpips}{0.152}{}{1}
\resultdef{evapp/bird_C_evapp-G}{mid_mask_psnr}{24.42}{}{1}
\resultdef{evapp/bird_C_evapp-G}{mid_mask_ssim}{0.711}{}{1}
\resultdef{evapp/bird_C_evapp-G}{mid_psnr}{31.56}{}{1}
\resultdef{evapp/bird_C_evapp-G}{mid_ssim}{0.892}{}{1}
\resultdef{evapp/bird_C_evapp-G}{n_dynamic}{40357}{}{1}
\resultdef{evapp/bird_C_evapp-G}{n_static}{65029}{}{1}
\resultdef{evapp/bird_C_evapp-G}{psnr}{32.73}{}{1}
\resultdef{evapp/bird_C_evapp-G}{sensor_c_neg}{0.104}{}{1}
\resultdef{evapp/bird_C_evapp-G}{sensor_c_pos}{0.102}{}{1}
\resultdef{evapp/bird_C_evapp-G}{sensor_warp_max_dev}{0.253}{}{1}
\resultdef{evapp/bird_C_evapp-G}{ssim}{0.897}{}{1}
\resultdef{evapp/bird_C_evapp-G}{train_minutes}{230}{}{1}
\resultdef{evapp/bird_C_evapp-P}{iter_ms_p50}{374}{}{1}
\resultdef{evapp/bird_C_evapp-P}{iter_ms_p95}{633}{}{1}
\resultdef{evapp/bird_C_evapp-P}{lpips}{0.058}{}{1}
\resultdef{evapp/bird_C_evapp-P}{mask_lpips}{0.122}{}{1}
\resultdef{evapp/bird_C_evapp-P}{mask_psnr}{26.05}{}{1}
\resultdef{evapp/bird_C_evapp-P}{mask_ssim}{0.739}{}{1}
\resultdef{evapp/bird_C_evapp-P}{mid_lpips}{0.067}{}{1}
\resultdef{evapp/bird_C_evapp-P}{mid_mask_lpips}{0.149}{}{1}
\resultdef{evapp/bird_C_evapp-P}{mid_mask_psnr}{24.48}{}{1}
\resultdef{evapp/bird_C_evapp-P}{mid_mask_ssim}{0.712}{}{1}
\resultdef{evapp/bird_C_evapp-P}{mid_psnr}{31.61}{}{1}
\resultdef{evapp/bird_C_evapp-P}{mid_ssim}{0.892}{}{1}
\resultdef{evapp/bird_C_evapp-P}{n_dynamic}{38661}{}{1}
\resultdef{evapp/bird_C_evapp-P}{n_static}{65230}{}{1}
\resultdef{evapp/bird_C_evapp-P}{psnr}{32.74}{}{1}
\resultdef{evapp/bird_C_evapp-P}{sensor_c_neg}{0.105}{}{1}
\resultdef{evapp/bird_C_evapp-P}{sensor_c_pos}{0.102}{}{1}
\resultdef{evapp/bird_C_evapp-P}{sensor_warp_max_dev}{0.252}{}{1}
\resultdef{evapp/bird_C_evapp-P}{ssim}{0.897}{}{1}
\resultdef{evapp/bird_C_evapp-P}{train_minutes}{177}{}{1}
\resultdef{evapp/bird_C_evapp-PG}{iter_ms_p50}{429}{}{1}
\resultdef{evapp/bird_C_evapp-PG}{iter_ms_p95}{760}{}{1}
\resultdef{evapp/bird_C_evapp-PG}{lpips}{0.057}{}{1}
\resultdef{evapp/bird_C_evapp-PG}{mask_lpips}{0.121}{}{1}
\resultdef{evapp/bird_C_evapp-PG}{mask_psnr}{25.92}{}{1}
\resultdef{evapp/bird_C_evapp-PG}{mask_ssim}{0.738}{}{1}
\resultdef{evapp/bird_C_evapp-PG}{mid_lpips}{0.067}{}{1}
\resultdef{evapp/bird_C_evapp-PG}{mid_mask_lpips}{0.148}{}{1}
\resultdef{evapp/bird_C_evapp-PG}{mid_mask_psnr}{24.34}{}{1}
\resultdef{evapp/bird_C_evapp-PG}{mid_mask_ssim}{0.711}{}{1}
\resultdef{evapp/bird_C_evapp-PG}{mid_psnr}{31.43}{}{1}
\resultdef{evapp/bird_C_evapp-PG}{mid_ssim}{0.891}{}{1}
\resultdef{evapp/bird_C_evapp-PG}{n_dynamic}{41153}{}{1}
\resultdef{evapp/bird_C_evapp-PG}{n_static}{71214}{}{1}
\resultdef{evapp/bird_C_evapp-PG}{psnr}{32.61}{}{1}
\resultdef{evapp/bird_C_evapp-PG}{sensor_c_neg}{0.105}{}{1}
\resultdef{evapp/bird_C_evapp-PG}{sensor_c_pos}{0.102}{}{1}
\resultdef{evapp/bird_C_evapp-PG}{sensor_warp_max_dev}{0.252}{}{1}
\resultdef{evapp/bird_C_evapp-PG}{ssim}{0.896}{}{1}
\resultdef{evapp/bird_C_evapp-PG}{train_minutes}{207}{}{1}
\resultdef{evapp/excavator_C_evapp-G}{iter_ms_p50}{359}{}{1}
\resultdef{evapp/excavator_C_evapp-G}{iter_ms_p95}{817}{}{1}
\resultdef{evapp/excavator_C_evapp-G}{lpips}{0.079}{}{1}
\resultdef{evapp/excavator_C_evapp-G}{mask_lpips}{0.108}{}{1}
\resultdef{evapp/excavator_C_evapp-G}{mask_psnr}{26.92}{}{1}
\resultdef{evapp/excavator_C_evapp-G}{mask_ssim}{0.806}{}{1}
\resultdef{evapp/excavator_C_evapp-G}{mid_lpips}{0.092}{}{1}
\resultdef{evapp/excavator_C_evapp-G}{mid_mask_lpips}{0.130}{}{1}
\resultdef{evapp/excavator_C_evapp-G}{mid_mask_psnr}{25.53}{}{1}
\resultdef{evapp/excavator_C_evapp-G}{mid_mask_ssim}{0.781}{}{1}
\resultdef{evapp/excavator_C_evapp-G}{mid_psnr}{30.72}{}{1}
\resultdef{evapp/excavator_C_evapp-G}{mid_ssim}{0.909}{}{1}
\resultdef{evapp/excavator_C_evapp-G}{n_dynamic}{37068}{}{1}
\resultdef{evapp/excavator_C_evapp-G}{n_static}{48882}{}{1}
\resultdef{evapp/excavator_C_evapp-G}{psnr}{31.93}{}{1}
\resultdef{evapp/excavator_C_evapp-G}{sensor_c_neg}{0.130}{}{1}
\resultdef{evapp/excavator_C_evapp-G}{sensor_c_pos}{0.126}{}{1}
\resultdef{evapp/excavator_C_evapp-G}{sensor_warp_max_dev}{0.252}{}{1}
\resultdef{evapp/excavator_C_evapp-G}{ssim}{0.917}{}{1}
\resultdef{evapp/excavator_C_evapp-G}{train_minutes}{205}{}{1}
\resultdef{evapp/excavator_C_evapp-P}{iter_ms_p50}{545}{}{1}
\resultdef{evapp/excavator_C_evapp-P}{iter_ms_p95}{897}{}{1}
\resultdef{evapp/excavator_C_evapp-P}{lpips}{0.072}{}{1}
\resultdef{evapp/excavator_C_evapp-P}{mask_lpips}{0.102}{}{1}
\resultdef{evapp/excavator_C_evapp-P}{mask_psnr}{27.13}{}{1}
\resultdef{evapp/excavator_C_evapp-P}{mask_ssim}{0.809}{}{1}
\resultdef{evapp/excavator_C_evapp-P}{mid_lpips}{0.085}{}{1}
\resultdef{evapp/excavator_C_evapp-P}{mid_mask_lpips}{0.125}{}{1}
\resultdef{evapp/excavator_C_evapp-P}{mid_mask_psnr}{25.86}{}{1}
\resultdef{evapp/excavator_C_evapp-P}{mid_mask_ssim}{0.785}{}{1}
\resultdef{evapp/excavator_C_evapp-P}{mid_psnr}{31.05}{}{1}
\resultdef{evapp/excavator_C_evapp-P}{mid_ssim}{0.911}{}{1}
\resultdef{evapp/excavator_C_evapp-P}{n_dynamic}{34140}{}{1}
\resultdef{evapp/excavator_C_evapp-P}{n_static}{44618}{}{1}
\resultdef{evapp/excavator_C_evapp-P}{psnr}{32.20}{}{1}
\resultdef{evapp/excavator_C_evapp-P}{sensor_c_neg}{0.130}{}{1}
\resultdef{evapp/excavator_C_evapp-P}{sensor_c_pos}{0.126}{}{1}
\resultdef{evapp/excavator_C_evapp-P}{sensor_warp_max_dev}{0.249}{}{1}
\resultdef{evapp/excavator_C_evapp-P}{ssim}{0.919}{}{1}
\resultdef{evapp/excavator_C_evapp-P}{train_minutes}{258}{}{1}
\resultdef{evapp/excavator_C_evapp-PD}{iter_ms_p50}{487}{}{1}
\resultdef{evapp/excavator_C_evapp-PD}{iter_ms_p95}{933}{}{1}
\resultdef{evapp/excavator_C_evapp-PD}{lpips}{0.078}{}{1}
\resultdef{evapp/excavator_C_evapp-PD}{mask_lpips}{0.108}{}{1}
\resultdef{evapp/excavator_C_evapp-PD}{mask_psnr}{26.69}{}{1}
\resultdef{evapp/excavator_C_evapp-PD}{mask_ssim}{0.802}{}{1}
\resultdef{evapp/excavator_C_evapp-PD}{mid_lpips}{0.092}{}{1}
\resultdef{evapp/excavator_C_evapp-PD}{mid_mask_lpips}{0.129}{}{1}
\resultdef{evapp/excavator_C_evapp-PD}{mid_mask_psnr}{25.64}{}{1}
\resultdef{evapp/excavator_C_evapp-PD}{mid_mask_ssim}{0.781}{}{1}
\resultdef{evapp/excavator_C_evapp-PD}{mid_psnr}{30.74}{}{1}
\resultdef{evapp/excavator_C_evapp-PD}{mid_ssim}{0.908}{}{1}
\resultdef{evapp/excavator_C_evapp-PD}{n_dynamic}{41827}{}{1}
\resultdef{evapp/excavator_C_evapp-PD}{n_static}{44876}{}{1}
\resultdef{evapp/excavator_C_evapp-PD}{psnr}{31.75}{}{1}
\resultdef{evapp/excavator_C_evapp-PD}{sensor_c_neg}{0.129}{}{1}
\resultdef{evapp/excavator_C_evapp-PD}{sensor_c_pos}{0.125}{}{1}
\resultdef{evapp/excavator_C_evapp-PD}{sensor_warp_max_dev}{0.250}{}{1}
\resultdef{evapp/excavator_C_evapp-PD}{ssim}{0.916}{}{1}
\resultdef{evapp/excavator_C_evapp-PD}{train_minutes}{254}{}{1}
\resultdef{evapp/excavator_C_evapp-PG}{iter_ms_p50}{427}{}{1}
\resultdef{evapp/excavator_C_evapp-PG}{iter_ms_p95}{738}{}{1}
\resultdef{evapp/excavator_C_evapp-PG}{lpips}{0.078}{}{1}
\resultdef{evapp/excavator_C_evapp-PG}{mask_lpips}{0.107}{}{1}
\resultdef{evapp/excavator_C_evapp-PG}{mask_psnr}{26.82}{}{1}
\resultdef{evapp/excavator_C_evapp-PG}{mask_ssim}{0.804}{}{1}
\resultdef{evapp/excavator_C_evapp-PG}{mid_lpips}{0.091}{}{1}
\resultdef{evapp/excavator_C_evapp-PG}{mid_mask_lpips}{0.126}{}{1}
\resultdef{evapp/excavator_C_evapp-PG}{mid_mask_psnr}{25.53}{}{1}
\resultdef{evapp/excavator_C_evapp-PG}{mid_mask_ssim}{0.779}{}{1}
\resultdef{evapp/excavator_C_evapp-PG}{mid_psnr}{30.62}{}{1}
\resultdef{evapp/excavator_C_evapp-PG}{mid_ssim}{0.907}{}{1}
\resultdef{evapp/excavator_C_evapp-PG}{n_dynamic}{40753}{}{1}
\resultdef{evapp/excavator_C_evapp-PG}{n_static}{48228}{}{1}
\resultdef{evapp/excavator_C_evapp-PG}{psnr}{31.79}{}{1}
\resultdef{evapp/excavator_C_evapp-PG}{sensor_c_neg}{0.130}{}{1}
\resultdef{evapp/excavator_C_evapp-PG}{sensor_c_pos}{0.126}{}{1}
\resultdef{evapp/excavator_C_evapp-PG}{sensor_warp_max_dev}{0.250}{}{1}
\resultdef{evapp/excavator_C_evapp-PG}{ssim}{0.916}{}{1}
\resultdef{evapp/excavator_C_evapp-PG}{train_minutes}{204}{}{1}
\resultdef{evapp/sunflower_C_evapp-G}{iter_ms_p50}{384}{}{1}
\resultdef{evapp/sunflower_C_evapp-G}{iter_ms_p95}{796}{}{1}
\resultdef{evapp/sunflower_C_evapp-G}{lpips}{0.044}{}{1}
\resultdef{evapp/sunflower_C_evapp-G}{mask_lpips}{0.070}{}{1}
\resultdef{evapp/sunflower_C_evapp-G}{mask_psnr}{24.55}{}{1}
\resultdef{evapp/sunflower_C_evapp-G}{mask_ssim}{0.781}{}{1}
\resultdef{evapp/sunflower_C_evapp-G}{mid_lpips}{0.052}{}{1}
\resultdef{evapp/sunflower_C_evapp-G}{mid_mask_lpips}{0.089}{}{1}
\resultdef{evapp/sunflower_C_evapp-G}{mid_mask_psnr}{22.96}{}{1}
\resultdef{evapp/sunflower_C_evapp-G}{mid_mask_ssim}{0.755}{}{1}
\resultdef{evapp/sunflower_C_evapp-G}{mid_psnr}{29.74}{}{1}
\resultdef{evapp/sunflower_C_evapp-G}{mid_ssim}{0.892}{}{1}
\resultdef{evapp/sunflower_C_evapp-G}{n_dynamic}{12280}{}{1}
\resultdef{evapp/sunflower_C_evapp-G}{n_static}{119180}{}{1}
\resultdef{evapp/sunflower_C_evapp-G}{psnr}{30.55}{}{1}
\resultdef{evapp/sunflower_C_evapp-G}{sensor_c_neg}{0.115}{}{1}
\resultdef{evapp/sunflower_C_evapp-G}{sensor_c_pos}{0.115}{}{1}
\resultdef{evapp/sunflower_C_evapp-G}{sensor_warp_max_dev}{0.239}{}{1}
\resultdef{evapp/sunflower_C_evapp-G}{ssim}{0.896}{}{1}
\resultdef{evapp/sunflower_C_evapp-G}{train_minutes}{200}{}{1}
\resultdef{evapp/sunflower_C_evapp-P}{iter_ms_p50}{348}{}{1}
\resultdef{evapp/sunflower_C_evapp-P}{iter_ms_p95}{785}{}{1}
\resultdef{evapp/sunflower_C_evapp-P}{lpips}{0.047}{}{1}
\resultdef{evapp/sunflower_C_evapp-P}{mask_lpips}{0.074}{}{1}
\resultdef{evapp/sunflower_C_evapp-P}{mask_psnr}{24.49}{}{1}
\resultdef{evapp/sunflower_C_evapp-P}{mask_ssim}{0.781}{}{1}
\resultdef{evapp/sunflower_C_evapp-P}{mid_lpips}{0.055}{}{1}
\resultdef{evapp/sunflower_C_evapp-P}{mid_mask_lpips}{0.093}{}{1}
\resultdef{evapp/sunflower_C_evapp-P}{mid_mask_psnr}{22.88}{}{1}
\resultdef{evapp/sunflower_C_evapp-P}{mid_mask_ssim}{0.756}{}{1}
\resultdef{evapp/sunflower_C_evapp-P}{mid_psnr}{29.54}{}{1}
\resultdef{evapp/sunflower_C_evapp-P}{mid_ssim}{0.891}{}{1}
\resultdef{evapp/sunflower_C_evapp-P}{n_dynamic}{13680}{}{1}
\resultdef{evapp/sunflower_C_evapp-P}{n_static}{116372}{}{1}
\resultdef{evapp/sunflower_C_evapp-P}{psnr}{30.44}{}{1}
\resultdef{evapp/sunflower_C_evapp-P}{sensor_c_neg}{0.116}{}{1}
\resultdef{evapp/sunflower_C_evapp-P}{sensor_c_pos}{0.115}{}{1}
\resultdef{evapp/sunflower_C_evapp-P}{sensor_warp_max_dev}{0.239}{}{1}
\resultdef{evapp/sunflower_C_evapp-P}{ssim}{0.895}{}{1}
\resultdef{evapp/sunflower_C_evapp-P}{train_minutes}{189}{}{1}
\resultdef{evapp/sunflower_C_evapp-PD}{iter_ms_p50}{446}{}{1}
\resultdef{evapp/sunflower_C_evapp-PD}{iter_ms_p95}{881}{}{1}
\resultdef{evapp/sunflower_C_evapp-PD}{lpips}{0.042}{}{1}
\resultdef{evapp/sunflower_C_evapp-PD}{mask_lpips}{0.064}{}{1}
\resultdef{evapp/sunflower_C_evapp-PD}{mask_psnr}{24.82}{}{1}
\resultdef{evapp/sunflower_C_evapp-PD}{mask_ssim}{0.782}{}{1}
\resultdef{evapp/sunflower_C_evapp-PD}{mid_lpips}{0.050}{}{1}
\resultdef{evapp/sunflower_C_evapp-PD}{mid_mask_lpips}{0.083}{}{1}
\resultdef{evapp/sunflower_C_evapp-PD}{mid_mask_psnr}{23.27}{}{1}
\resultdef{evapp/sunflower_C_evapp-PD}{mid_mask_ssim}{0.757}{}{1}
\resultdef{evapp/sunflower_C_evapp-PD}{mid_psnr}{29.81}{}{1}
\resultdef{evapp/sunflower_C_evapp-PD}{mid_ssim}{0.893}{}{1}
\resultdef{evapp/sunflower_C_evapp-PD}{n_dynamic}{13388}{}{1}
\resultdef{evapp/sunflower_C_evapp-PD}{n_static}{114015}{}{1}
\resultdef{evapp/sunflower_C_evapp-PD}{psnr}{30.62}{}{1}
\resultdef{evapp/sunflower_C_evapp-PD}{sensor_c_neg}{0.115}{}{1}
\resultdef{evapp/sunflower_C_evapp-PD}{sensor_c_pos}{0.115}{}{1}
\resultdef{evapp/sunflower_C_evapp-PD}{sensor_warp_max_dev}{0.239}{}{1}
\resultdef{evapp/sunflower_C_evapp-PD}{ssim}{0.896}{}{1}
\resultdef{evapp/sunflower_C_evapp-PD}{train_minutes}{234}{}{1}
\resultdef{evapp/sunflower_C_evapp-PG}{iter_ms_p50}{453}{}{1}
\resultdef{evapp/sunflower_C_evapp-PG}{iter_ms_p95}{792}{}{1}
\resultdef{evapp/sunflower_C_evapp-PG}{lpips}{0.044}{}{1}
\resultdef{evapp/sunflower_C_evapp-PG}{mask_lpips}{0.068}{}{1}
\resultdef{evapp/sunflower_C_evapp-PG}{mask_psnr}{24.71}{}{1}
\resultdef{evapp/sunflower_C_evapp-PG}{mask_ssim}{0.782}{}{1}
\resultdef{evapp/sunflower_C_evapp-PG}{mid_lpips}{0.051}{}{1}
\resultdef{evapp/sunflower_C_evapp-PG}{mid_mask_lpips}{0.086}{}{1}
\resultdef{evapp/sunflower_C_evapp-PG}{mid_mask_psnr}{23.14}{}{1}
\resultdef{evapp/sunflower_C_evapp-PG}{mid_mask_ssim}{0.756}{}{1}
\resultdef{evapp/sunflower_C_evapp-PG}{mid_psnr}{29.78}{}{1}
\resultdef{evapp/sunflower_C_evapp-PG}{mid_ssim}{0.892}{}{1}
\resultdef{evapp/sunflower_C_evapp-PG}{n_dynamic}{13900}{}{1}
\resultdef{evapp/sunflower_C_evapp-PG}{n_static}{114804}{}{1}
\resultdef{evapp/sunflower_C_evapp-PG}{psnr}{30.57}{}{1}
\resultdef{evapp/sunflower_C_evapp-PG}{sensor_c_neg}{0.115}{}{1}
\resultdef{evapp/sunflower_C_evapp-PG}{sensor_c_pos}{0.115}{}{1}
\resultdef{evapp/sunflower_C_evapp-PG}{sensor_warp_max_dev}{0.239}{}{1}
\resultdef{evapp/sunflower_C_evapp-PG}{ssim}{0.896}{}{1}
\resultdef{evapp/sunflower_C_evapp-PG}{train_minutes}{218}{}{1}
\resultdef{evapp_mv/mv3gloss_C_evapp_base_3cam}{iter_ms_p50}{84}{}{1}
\resultdef{evapp_mv/mv3gloss_C_evapp_base_3cam}{iter_ms_p95}{127}{}{1}
\resultdef{evapp_mv/mv3gloss_C_evapp_base_3cam}{lpips}{0.005}{}{1}
\resultdef{evapp_mv/mv3gloss_C_evapp_base_3cam}{mask_lpips}{0.061}{}{1}
\resultdef{evapp_mv/mv3gloss_C_evapp_base_3cam}{mask_psnr}{26.20}{}{1}
\resultdef{evapp_mv/mv3gloss_C_evapp_base_3cam}{mask_ssim}{0.891}{}{1}
\resultdef{evapp_mv/mv3gloss_C_evapp_base_3cam}{mid_lpips}{0.005}{}{1}
\resultdef{evapp_mv/mv3gloss_C_evapp_base_3cam}{mid_mask_lpips}{0.065}{}{1}
\resultdef{evapp_mv/mv3gloss_C_evapp_base_3cam}{mid_mask_psnr}{25.72}{}{1}
\resultdef{evapp_mv/mv3gloss_C_evapp_base_3cam}{mid_mask_ssim}{0.875}{}{1}
\resultdef{evapp_mv/mv3gloss_C_evapp_base_3cam}{mid_psnr}{39.22}{}{1}
\resultdef{evapp_mv/mv3gloss_C_evapp_base_3cam}{mid_ssim}{0.994}{}{1}
\resultdef{evapp_mv/mv3gloss_C_evapp_base_3cam}{n_dynamic}{5222}{}{1}
\resultdef{evapp_mv/mv3gloss_C_evapp_base_3cam}{n_static}{383856}{}{1}
\resultdef{evapp_mv/mv3gloss_C_evapp_base_3cam}{psnr}{39.69}{}{1}
\resultdef{evapp_mv/mv3gloss_C_evapp_base_3cam}{ssim}{0.995}{}{1}
\resultdef{evapp_mv/mv3gloss_C_evapp_base_3cam}{train_minutes}{40}{}{1}
\resultdef{evapp_mv/mv3gloss_C_evapp_nasg_3cam}{iter_ms_p50}{243}{}{1}
\resultdef{evapp_mv/mv3gloss_C_evapp_nasg_3cam}{iter_ms_p95}{284}{}{1}
\resultdef{evapp_mv/mv3gloss_C_evapp_nasg_3cam}{lpips}{0.005}{}{1}
\resultdef{evapp_mv/mv3gloss_C_evapp_nasg_3cam}{mask_lpips}{0.061}{}{1}
\resultdef{evapp_mv/mv3gloss_C_evapp_nasg_3cam}{mask_psnr}{26.16}{}{1}
\resultdef{evapp_mv/mv3gloss_C_evapp_nasg_3cam}{mask_ssim}{0.892}{}{1}
\resultdef{evapp_mv/mv3gloss_C_evapp_nasg_3cam}{mid_lpips}{0.005}{}{1}
\resultdef{evapp_mv/mv3gloss_C_evapp_nasg_3cam}{mid_mask_lpips}{0.065}{}{1}
\resultdef{evapp_mv/mv3gloss_C_evapp_nasg_3cam}{mid_mask_psnr}{25.67}{}{1}
\resultdef{evapp_mv/mv3gloss_C_evapp_nasg_3cam}{mid_mask_ssim}{0.876}{}{1}
\resultdef{evapp_mv/mv3gloss_C_evapp_nasg_3cam}{mid_psnr}{39.17}{}{1}
\resultdef{evapp_mv/mv3gloss_C_evapp_nasg_3cam}{mid_ssim}{0.994}{}{1}
\resultdef{evapp_mv/mv3gloss_C_evapp_nasg_3cam}{n_dynamic}{5048}{}{1}
\resultdef{evapp_mv/mv3gloss_C_evapp_nasg_3cam}{n_static}{386491}{}{1}
\resultdef{evapp_mv/mv3gloss_C_evapp_nasg_3cam}{psnr}{39.65}{}{1}
\resultdef{evapp_mv/mv3gloss_C_evapp_nasg_3cam}{ssim}{0.995}{}{1}
\resultdef{evapp_mv/mv3gloss_C_evapp_nasg_3cam}{train_minutes}{106}{}{1}
\resultdef{evapp_mv/mv3gloss_C_evapp_nasgjoint_3cam}{iter_ms_p50}{538}{}{1}
\resultdef{evapp_mv/mv3gloss_C_evapp_nasgjoint_3cam}{iter_ms_p95}{579}{}{1}
\resultdef{evapp_mv/mv3gloss_C_evapp_nasgjoint_3cam}{lpips}{0.005}{}{1}
\resultdef{evapp_mv/mv3gloss_C_evapp_nasgjoint_3cam}{mask_lpips}{0.060}{}{1}
\resultdef{evapp_mv/mv3gloss_C_evapp_nasgjoint_3cam}{mask_psnr}{26.22}{}{1}
\resultdef{evapp_mv/mv3gloss_C_evapp_nasgjoint_3cam}{mask_ssim}{0.894}{}{1}
\resultdef{evapp_mv/mv3gloss_C_evapp_nasgjoint_3cam}{mid_lpips}{0.005}{}{1}
\resultdef{evapp_mv/mv3gloss_C_evapp_nasgjoint_3cam}{mid_mask_lpips}{0.064}{}{1}
\resultdef{evapp_mv/mv3gloss_C_evapp_nasgjoint_3cam}{mid_mask_psnr}{25.74}{}{1}
\resultdef{evapp_mv/mv3gloss_C_evapp_nasgjoint_3cam}{mid_mask_ssim}{0.878}{}{1}
\resultdef{evapp_mv/mv3gloss_C_evapp_nasgjoint_3cam}{mid_psnr}{39.24}{}{1}
\resultdef{evapp_mv/mv3gloss_C_evapp_nasgjoint_3cam}{mid_ssim}{0.994}{}{1}
\resultdef{evapp_mv/mv3gloss_C_evapp_nasgjoint_3cam}{n_dynamic}{5365}{}{1}
\resultdef{evapp_mv/mv3gloss_C_evapp_nasgjoint_3cam}{n_static}{387633}{}{1}
\resultdef{evapp_mv/mv3gloss_C_evapp_nasgjoint_3cam}{psnr}{39.71}{}{1}
\resultdef{evapp_mv/mv3gloss_C_evapp_nasgjoint_3cam}{ssim}{0.995}{}{1}
\resultdef{evapp_mv/mv3gloss_C_evapp_nasgjoint_3cam}{train_minutes}{225}{}{1}
\resultdef{evapp_mv/mv3gloss_C_evapp_nasgjointxg_3cam}{iter_ms_p50}{273}{}{1}
\resultdef{evapp_mv/mv3gloss_C_evapp_nasgjointxg_3cam}{iter_ms_p95}{343}{}{1}
\resultdef{evapp_mv/mv3gloss_C_evapp_nasgjointxg_3cam}{lpips}{0.005}{}{1}
\resultdef{evapp_mv/mv3gloss_C_evapp_nasgjointxg_3cam}{mask_lpips}{0.063}{}{1}
\resultdef{evapp_mv/mv3gloss_C_evapp_nasgjointxg_3cam}{mask_psnr}{26.14}{}{1}
\resultdef{evapp_mv/mv3gloss_C_evapp_nasgjointxg_3cam}{mask_ssim}{0.890}{}{1}
\resultdef{evapp_mv/mv3gloss_C_evapp_nasgjointxg_3cam}{mid_lpips}{0.005}{}{1}
\resultdef{evapp_mv/mv3gloss_C_evapp_nasgjointxg_3cam}{mid_mask_lpips}{0.068}{}{1}
\resultdef{evapp_mv/mv3gloss_C_evapp_nasgjointxg_3cam}{mid_mask_psnr}{25.68}{}{1}
\resultdef{evapp_mv/mv3gloss_C_evapp_nasgjointxg_3cam}{mid_mask_ssim}{0.875}{}{1}
\resultdef{evapp_mv/mv3gloss_C_evapp_nasgjointxg_3cam}{mid_psnr}{39.18}{}{1}
\resultdef{evapp_mv/mv3gloss_C_evapp_nasgjointxg_3cam}{mid_ssim}{0.994}{}{1}
\resultdef{evapp_mv/mv3gloss_C_evapp_nasgjointxg_3cam}{n_dynamic}{4939}{}{1}
\resultdef{evapp_mv/mv3gloss_C_evapp_nasgjointxg_3cam}{n_static}{382565}{}{1}
\resultdef{evapp_mv/mv3gloss_C_evapp_nasgjointxg_3cam}{psnr}{39.64}{}{1}
\resultdef{evapp_mv/mv3gloss_C_evapp_nasgjointxg_3cam}{ssim}{0.995}{}{1}
\resultdef{evapp_mv/mv3gloss_C_evapp_nasgjointxg_3cam}{train_minutes}{120}{}{1}
\resultdef{evapp_mv/syntheagle4s_C_evapp_base_3cam}{iter_ms_p50}{88}{}{1}
\resultdef{evapp_mv/syntheagle4s_C_evapp_base_3cam}{iter_ms_p95}{130}{}{1}
\resultdef{evapp_mv/syntheagle4s_C_evapp_base_3cam}{lpips}{0.018}{}{1}
\resultdef{evapp_mv/syntheagle4s_C_evapp_base_3cam}{mask_lpips}{0.167}{}{1}
\resultdef{evapp_mv/syntheagle4s_C_evapp_base_3cam}{mask_psnr}{20.76}{}{1}
\resultdef{evapp_mv/syntheagle4s_C_evapp_base_3cam}{mask_ssim}{0.798}{}{1}
\resultdef{evapp_mv/syntheagle4s_C_evapp_base_3cam}{mid_lpips}{0.019}{}{1}
\resultdef{evapp_mv/syntheagle4s_C_evapp_base_3cam}{mid_mask_lpips}{0.172}{}{1}
\resultdef{evapp_mv/syntheagle4s_C_evapp_base_3cam}{mid_mask_psnr}{20.14}{}{1}
\resultdef{evapp_mv/syntheagle4s_C_evapp_base_3cam}{mid_mask_ssim}{0.771}{}{1}
\resultdef{evapp_mv/syntheagle4s_C_evapp_base_3cam}{mid_psnr}{33.21}{}{1}
\resultdef{evapp_mv/syntheagle4s_C_evapp_base_3cam}{mid_ssim}{0.989}{}{1}
\resultdef{evapp_mv/syntheagle4s_C_evapp_base_3cam}{n_dynamic}{16312}{}{1}
\resultdef{evapp_mv/syntheagle4s_C_evapp_base_3cam}{n_static}{383598}{}{1}
\resultdef{evapp_mv/syntheagle4s_C_evapp_base_3cam}{psnr}{33.84}{}{1}
\resultdef{evapp_mv/syntheagle4s_C_evapp_base_3cam}{ssim}{0.990}{}{1}
\resultdef{evapp_mv/syntheagle4s_C_evapp_base_3cam}{train_minutes}{41}{}{1}
\resultdef{evapp_mv/syntheagle4s_C_evapp_nasg_3cam}{iter_ms_p50}{125}{}{1}
\resultdef{evapp_mv/syntheagle4s_C_evapp_nasg_3cam}{iter_ms_p95}{160}{}{1}
\resultdef{evapp_mv/syntheagle4s_C_evapp_nasg_3cam}{lpips}{0.018}{}{1}
\resultdef{evapp_mv/syntheagle4s_C_evapp_nasg_3cam}{mask_lpips}{0.167}{}{1}
\resultdef{evapp_mv/syntheagle4s_C_evapp_nasg_3cam}{mask_psnr}{20.70}{}{1}
\resultdef{evapp_mv/syntheagle4s_C_evapp_nasg_3cam}{mask_ssim}{0.795}{}{1}
\resultdef{evapp_mv/syntheagle4s_C_evapp_nasg_3cam}{mid_lpips}{0.019}{}{1}
\resultdef{evapp_mv/syntheagle4s_C_evapp_nasg_3cam}{mid_mask_lpips}{0.171}{}{1}
\resultdef{evapp_mv/syntheagle4s_C_evapp_nasg_3cam}{mid_mask_psnr}{20.07}{}{1}
\resultdef{evapp_mv/syntheagle4s_C_evapp_nasg_3cam}{mid_mask_ssim}{0.768}{}{1}
\resultdef{evapp_mv/syntheagle4s_C_evapp_nasg_3cam}{mid_psnr}{33.15}{}{1}
\resultdef{evapp_mv/syntheagle4s_C_evapp_nasg_3cam}{mid_ssim}{0.988}{}{1}
\resultdef{evapp_mv/syntheagle4s_C_evapp_nasg_3cam}{n_dynamic}{16079}{}{1}
\resultdef{evapp_mv/syntheagle4s_C_evapp_nasg_3cam}{n_static}{390545}{}{1}
\resultdef{evapp_mv/syntheagle4s_C_evapp_nasg_3cam}{psnr}{33.77}{}{1}
\resultdef{evapp_mv/syntheagle4s_C_evapp_nasg_3cam}{ssim}{0.990}{}{1}
\resultdef{evapp_mv/syntheagle4s_C_evapp_nasg_3cam}{train_minutes}{56}{}{1}
\resultdef{event4dgs/bird_C_event4dgs30k-drop10}{iter_ms_p50}{204}{104}{2}
\resultdef{event4dgs/bird_C_event4dgs30k-drop10}{iter_ms_p95}{236}{111}{2}
\resultdef{event4dgs/bird_C_event4dgs30k-drop10}{lpips}{0.075}{0.001}{2}
\resultdef{event4dgs/bird_C_event4dgs30k-drop10}{mask_lpips}{0.181}{0.002}{2}
\resultdef{event4dgs/bird_C_event4dgs30k-drop10}{mask_psnr}{25.14}{0.00}{2}
\resultdef{event4dgs/bird_C_event4dgs30k-drop10}{mask_ssim}{0.740}{0.000}{2}
\resultdef{event4dgs/bird_C_event4dgs30k-drop10}{mid_lpips}{0.086}{0.000}{2}
\resultdef{event4dgs/bird_C_event4dgs30k-drop10}{mid_mask_lpips}{0.210}{0.001}{2}
\resultdef{event4dgs/bird_C_event4dgs30k-drop10}{mid_mask_psnr}{24.05}{0.01}{2}
\resultdef{event4dgs/bird_C_event4dgs30k-drop10}{mid_mask_ssim}{0.724}{0.000}{2}
\resultdef{event4dgs/bird_C_event4dgs30k-drop10}{mid_psnr}{30.56}{0.04}{2}
\resultdef{event4dgs/bird_C_event4dgs30k-drop10}{mid_ssim}{0.884}{0.001}{2}
\resultdef{event4dgs/bird_C_event4dgs30k-drop10}{n_dynamic}{0}{0}{2}
\resultdef{event4dgs/bird_C_event4dgs30k-drop10}{n_static}{143706}{14485}{2}
\resultdef{event4dgs/bird_C_event4dgs30k-drop10}{psnr}{31.56}{0.04}{2}
\resultdef{event4dgs/bird_C_event4dgs30k-drop10}{ssim}{0.890}{0.001}{2}
\resultdef{event4dgs/bird_C_event4dgs30k-drop10}{train_minutes}{89}{44}{2}
\resultdef{event4dgs/bird_D_event4dgs30k-drop10}{iter_ms_p50}{169}{}{1}
\resultdef{event4dgs/bird_D_event4dgs30k-drop10}{iter_ms_p95}{192}{}{1}
\resultdef{event4dgs/bird_D_event4dgs30k-drop10}{lpips}{0.116}{}{1}
\resultdef{event4dgs/bird_D_event4dgs30k-drop10}{mask_lpips}{0.244}{}{1}
\resultdef{event4dgs/bird_D_event4dgs30k-drop10}{mask_psnr}{23.32}{}{1}
\resultdef{event4dgs/bird_D_event4dgs30k-drop10}{mask_ssim}{0.695}{}{1}
\resultdef{event4dgs/bird_D_event4dgs30k-drop10}{mid_lpips}{0.138}{}{1}
\resultdef{event4dgs/bird_D_event4dgs30k-drop10}{mid_mask_lpips}{0.284}{}{1}
\resultdef{event4dgs/bird_D_event4dgs30k-drop10}{mid_mask_psnr}{22.83}{}{1}
\resultdef{event4dgs/bird_D_event4dgs30k-drop10}{mid_mask_ssim}{0.689}{}{1}
\resultdef{event4dgs/bird_D_event4dgs30k-drop10}{mid_psnr}{27.61}{}{1}
\resultdef{event4dgs/bird_D_event4dgs30k-drop10}{mid_ssim}{0.849}{}{1}
\resultdef{event4dgs/bird_D_event4dgs30k-drop10}{n_dynamic}{0}{}{1}
\resultdef{event4dgs/bird_D_event4dgs30k-drop10}{n_static}{162976}{}{1}
\resultdef{event4dgs/bird_D_event4dgs30k-drop10}{psnr}{28.66}{}{1}
\resultdef{event4dgs/bird_D_event4dgs30k-drop10}{ssim}{0.861}{}{1}
\resultdef{event4dgs/bird_D_event4dgs30k-drop10}{train_minutes}{72}{}{1}
\resultdef{event4dgs/excavator_C_event4dgs30k-drop10}{iter_ms_p50}{194}{57}{2}
\resultdef{event4dgs/excavator_C_event4dgs30k-drop10}{iter_ms_p95}{232}{62}{2}
\resultdef{event4dgs/excavator_C_event4dgs30k-drop10}{lpips}{0.105}{0.001}{2}
\resultdef{event4dgs/excavator_C_event4dgs30k-drop10}{mask_lpips}{0.158}{0.002}{2}
\resultdef{event4dgs/excavator_C_event4dgs30k-drop10}{mask_psnr}{25.01}{0.19}{2}
\resultdef{event4dgs/excavator_C_event4dgs30k-drop10}{mask_ssim}{0.771}{0.001}{2}
\resultdef{event4dgs/excavator_C_event4dgs30k-drop10}{mid_lpips}{0.119}{0.002}{2}
\resultdef{event4dgs/excavator_C_event4dgs30k-drop10}{mid_mask_lpips}{0.180}{0.000}{2}
\resultdef{event4dgs/excavator_C_event4dgs30k-drop10}{mid_mask_psnr}{23.98}{0.18}{2}
\resultdef{event4dgs/excavator_C_event4dgs30k-drop10}{mid_mask_ssim}{0.750}{0.001}{2}
\resultdef{event4dgs/excavator_C_event4dgs30k-drop10}{mid_psnr}{28.87}{0.09}{2}
\resultdef{event4dgs/excavator_C_event4dgs30k-drop10}{mid_ssim}{0.898}{0.001}{2}
\resultdef{event4dgs/excavator_C_event4dgs30k-drop10}{n_dynamic}{0}{0}{2}
\resultdef{event4dgs/excavator_C_event4dgs30k-drop10}{n_static}{118060}{5655}{2}
\resultdef{event4dgs/excavator_C_event4dgs30k-drop10}{psnr}{29.81}{0.13}{2}
\resultdef{event4dgs/excavator_C_event4dgs30k-drop10}{ssim}{0.906}{0.000}{2}
\resultdef{event4dgs/excavator_C_event4dgs30k-drop10}{train_minutes}{84}{24}{2}
\resultdef{event4dgs/excavator_D_event4dgs30k-drop10}{iter_ms_p50}{148}{}{1}
\resultdef{event4dgs/excavator_D_event4dgs30k-drop10}{iter_ms_p95}{174}{}{1}
\resultdef{event4dgs/excavator_D_event4dgs30k-drop10}{lpips}{0.161}{}{1}
\resultdef{event4dgs/excavator_D_event4dgs30k-drop10}{mask_lpips}{0.224}{}{1}
\resultdef{event4dgs/excavator_D_event4dgs30k-drop10}{mask_psnr}{22.47}{}{1}
\resultdef{event4dgs/excavator_D_event4dgs30k-drop10}{mask_ssim}{0.700}{}{1}
\resultdef{event4dgs/excavator_D_event4dgs30k-drop10}{mid_lpips}{0.203}{}{1}
\resultdef{event4dgs/excavator_D_event4dgs30k-drop10}{mid_mask_lpips}{0.272}{}{1}
\resultdef{event4dgs/excavator_D_event4dgs30k-drop10}{mid_mask_psnr}{21.31}{}{1}
\resultdef{event4dgs/excavator_D_event4dgs30k-drop10}{mid_mask_ssim}{0.669}{}{1}
\resultdef{event4dgs/excavator_D_event4dgs30k-drop10}{mid_psnr}{25.60}{}{1}
\resultdef{event4dgs/excavator_D_event4dgs30k-drop10}{mid_ssim}{0.846}{}{1}
\resultdef{event4dgs/excavator_D_event4dgs30k-drop10}{n_dynamic}{0}{}{1}
\resultdef{event4dgs/excavator_D_event4dgs30k-drop10}{n_static}{125569}{}{1}
\resultdef{event4dgs/excavator_D_event4dgs30k-drop10}{psnr}{26.96}{}{1}
\resultdef{event4dgs/excavator_D_event4dgs30k-drop10}{ssim}{0.866}{}{1}
\resultdef{event4dgs/excavator_D_event4dgs30k-drop10}{train_minutes}{63}{}{1}
\resultdef{event4dgs/jeep_C_event4dgs30k-posefix-drop10}{iter_ms_p50}{193}{63}{2}
\resultdef{event4dgs/jeep_C_event4dgs30k-posefix-drop10}{iter_ms_p95}{227}{69}{2}
\resultdef{event4dgs/jeep_C_event4dgs30k-posefix-drop10}{lpips}{0.062}{0.001}{2}
\resultdef{event4dgs/jeep_C_event4dgs30k-posefix-drop10}{mask_lpips}{0.157}{0.003}{2}
\resultdef{event4dgs/jeep_C_event4dgs30k-posefix-drop10}{mask_psnr}{25.27}{0.06}{2}
\resultdef{event4dgs/jeep_C_event4dgs30k-posefix-drop10}{mask_ssim}{0.725}{0.003}{2}
\resultdef{event4dgs/jeep_C_event4dgs30k-posefix-drop10}{mid_lpips}{0.068}{0.000}{2}
\resultdef{event4dgs/jeep_C_event4dgs30k-posefix-drop10}{mid_mask_lpips}{0.168}{0.003}{2}
\resultdef{event4dgs/jeep_C_event4dgs30k-posefix-drop10}{mid_mask_psnr}{24.72}{0.06}{2}
\resultdef{event4dgs/jeep_C_event4dgs30k-posefix-drop10}{mid_mask_ssim}{0.708}{0.003}{2}
\resultdef{event4dgs/jeep_C_event4dgs30k-posefix-drop10}{mid_psnr}{29.41}{0.07}{2}
\resultdef{event4dgs/jeep_C_event4dgs30k-posefix-drop10}{mid_ssim}{0.866}{0.000}{2}
\resultdef{event4dgs/jeep_C_event4dgs30k-posefix-drop10}{n_dynamic}{0}{0}{2}
\resultdef{event4dgs/jeep_C_event4dgs30k-posefix-drop10}{n_static}{125948}{3180}{2}
\resultdef{event4dgs/jeep_C_event4dgs30k-posefix-drop10}{psnr}{30.15}{0.10}{2}
\resultdef{event4dgs/jeep_C_event4dgs30k-posefix-drop10}{ssim}{0.874}{0.001}{2}
\resultdef{event4dgs/jeep_C_event4dgs30k-posefix-drop10}{train_minutes}{82}{27}{2}
\resultdef{event4dgs/jeep_D_event4dgs30k-posefix-drop10}{iter_ms_p50}{172}{}{1}
\resultdef{event4dgs/jeep_D_event4dgs30k-posefix-drop10}{iter_ms_p95}{197}{}{1}
\resultdef{event4dgs/jeep_D_event4dgs30k-posefix-drop10}{lpips}{0.100}{}{1}
\resultdef{event4dgs/jeep_D_event4dgs30k-posefix-drop10}{mask_lpips}{0.221}{}{1}
\resultdef{event4dgs/jeep_D_event4dgs30k-posefix-drop10}{mask_psnr}{22.20}{}{1}
\resultdef{event4dgs/jeep_D_event4dgs30k-posefix-drop10}{mask_ssim}{0.615}{}{1}
\resultdef{event4dgs/jeep_D_event4dgs30k-posefix-drop10}{mid_lpips}{0.119}{}{1}
\resultdef{event4dgs/jeep_D_event4dgs30k-posefix-drop10}{mid_mask_lpips}{0.259}{}{1}
\resultdef{event4dgs/jeep_D_event4dgs30k-posefix-drop10}{mid_mask_psnr}{21.05}{}{1}
\resultdef{event4dgs/jeep_D_event4dgs30k-posefix-drop10}{mid_mask_ssim}{0.568}{}{1}
\resultdef{event4dgs/jeep_D_event4dgs30k-posefix-drop10}{mid_psnr}{25.12}{}{1}
\resultdef{event4dgs/jeep_D_event4dgs30k-posefix-drop10}{mid_ssim}{0.806}{}{1}
\resultdef{event4dgs/jeep_D_event4dgs30k-posefix-drop10}{n_dynamic}{0}{}{1}
\resultdef{event4dgs/jeep_D_event4dgs30k-posefix-drop10}{n_static}{152862}{}{1}
\resultdef{event4dgs/jeep_D_event4dgs30k-posefix-drop10}{psnr}{26.46}{}{1}
\resultdef{event4dgs/jeep_D_event4dgs30k-posefix-drop10}{ssim}{0.827}{}{1}
\resultdef{event4dgs/jeep_D_event4dgs30k-posefix-drop10}{train_minutes}{75}{}{1}
\resultdef{event4dgs/sunflower_C_event4dgs30k-drop10}{iter_ms_p50}{221}{65}{2}
\resultdef{event4dgs/sunflower_C_event4dgs30k-drop10}{iter_ms_p95}{265}{77}{2}
\resultdef{event4dgs/sunflower_C_event4dgs30k-drop10}{lpips}{0.078}{0.002}{2}
\resultdef{event4dgs/sunflower_C_event4dgs30k-drop10}{mask_lpips}{0.132}{0.003}{2}
\resultdef{event4dgs/sunflower_C_event4dgs30k-drop10}{mask_psnr}{21.30}{0.05}{2}
\resultdef{event4dgs/sunflower_C_event4dgs30k-drop10}{mask_ssim}{0.704}{0.001}{2}
\resultdef{event4dgs/sunflower_C_event4dgs30k-drop10}{mid_lpips}{0.092}{0.004}{2}
\resultdef{event4dgs/sunflower_C_event4dgs30k-drop10}{mid_mask_lpips}{0.159}{0.004}{2}
\resultdef{event4dgs/sunflower_C_event4dgs30k-drop10}{mid_mask_psnr}{20.33}{0.10}{2}
\resultdef{event4dgs/sunflower_C_event4dgs30k-drop10}{mid_mask_ssim}{0.688}{0.002}{2}
\resultdef{event4dgs/sunflower_C_event4dgs30k-drop10}{mid_psnr}{27.20}{0.20}{2}
\resultdef{event4dgs/sunflower_C_event4dgs30k-drop10}{mid_ssim}{0.870}{0.004}{2}
\resultdef{event4dgs/sunflower_C_event4dgs30k-drop10}{n_dynamic}{0}{0}{2}
\resultdef{event4dgs/sunflower_C_event4dgs30k-drop10}{n_static}{171730}{15366}{2}
\resultdef{event4dgs/sunflower_C_event4dgs30k-drop10}{psnr}{28.05}{0.11}{2}
\resultdef{event4dgs/sunflower_C_event4dgs30k-drop10}{ssim}{0.876}{0.002}{2}
\resultdef{event4dgs/sunflower_C_event4dgs30k-drop10}{train_minutes}{95}{26}{2}
\resultdef{event4dgs/sunflower_D_event4dgs30k-drop10}{iter_ms_p50}{182}{}{1}
\resultdef{event4dgs/sunflower_D_event4dgs30k-drop10}{iter_ms_p95}{215}{}{1}
\resultdef{event4dgs/sunflower_D_event4dgs30k-drop10}{lpips}{0.129}{}{1}
\resultdef{event4dgs/sunflower_D_event4dgs30k-drop10}{mask_lpips}{0.208}{}{1}
\resultdef{event4dgs/sunflower_D_event4dgs30k-drop10}{mask_psnr}{19.79}{}{1}
\resultdef{event4dgs/sunflower_D_event4dgs30k-drop10}{mask_ssim}{0.658}{}{1}
\resultdef{event4dgs/sunflower_D_event4dgs30k-drop10}{mid_lpips}{0.161}{}{1}
\resultdef{event4dgs/sunflower_D_event4dgs30k-drop10}{mid_mask_lpips}{0.251}{}{1}
\resultdef{event4dgs/sunflower_D_event4dgs30k-drop10}{mid_mask_psnr}{19.15}{}{1}
\resultdef{event4dgs/sunflower_D_event4dgs30k-drop10}{mid_mask_ssim}{0.646}{}{1}
\resultdef{event4dgs/sunflower_D_event4dgs30k-drop10}{mid_psnr}{24.37}{}{1}
\resultdef{event4dgs/sunflower_D_event4dgs30k-drop10}{mid_ssim}{0.820}{}{1}
\resultdef{event4dgs/sunflower_D_event4dgs30k-drop10}{n_dynamic}{0}{}{1}
\resultdef{event4dgs/sunflower_D_event4dgs30k-drop10}{n_static}{168985}{}{1}
\resultdef{event4dgs/sunflower_D_event4dgs30k-drop10}{psnr}{25.43}{}{1}
\resultdef{event4dgs/sunflower_D_event4dgs30k-drop10}{ssim}{0.837}{}{1}
\resultdef{event4dgs/sunflower_D_event4dgs30k-drop10}{train_minutes}{79}{}{1}
\resultdef{evgain/bird_B}{mask_psnr}{\ensuremath{+}2.81}{0.25}{3}
\resultdef{evgain/bird_B}{psnr}{\ensuremath{+}1.35}{0.27}{3}
\resultdef{evgain/bird_C}{mask_psnr}{\ensuremath{+}4.55}{0.11}{2}
\resultdef{evgain/bird_C}{psnr}{\ensuremath{+}4.45}{0.08}{2}
\resultdef{evgain/bird_D}{mask_psnr}{\ensuremath{+}5.07}{}{1}
\resultdef{evgain/bird_D}{psnr}{\ensuremath{+}7.00}{}{1}
\resultdef{evgain/excavator_B}{mask_psnr}{\ensuremath{+}1.30}{0.04}{3}
\resultdef{evgain/excavator_B}{psnr}{\ensuremath{+}0.68}{0.13}{3}
\resultdef{evgain/excavator_C}{mask_psnr}{\ensuremath{+}4.22}{0.11}{2}
\resultdef{evgain/excavator_C}{psnr}{\ensuremath{+}4.18}{0.62}{2}
\resultdef{evgain/excavator_D}{mask_psnr}{\ensuremath{+}7.16}{0.72}{2}
\resultdef{evgain/excavator_D}{psnr}{\ensuremath{+}7.36}{0.60}{2}
\resultdef{evgain/jeep_posefix_B}{mask_psnr}{\ensuremath{-}0.42}{0.04}{3}
\resultdef{evgain/jeep_posefix_B}{psnr}{\ensuremath{-}0.46}{0.21}{3}
\resultdef{evgain/jeep_posefix_C}{mask_psnr}{\ensuremath{+}3.34}{0.29}{2}
\resultdef{evgain/jeep_posefix_C}{psnr}{\ensuremath{+}3.00}{0.42}{2}
\resultdef{evgain/jeep_posefix_D}{mask_psnr}{\ensuremath{+}6.24}{}{1}
\resultdef{evgain/jeep_posefix_D}{psnr}{\ensuremath{+}6.42}{}{1}
\resultdef{evgain/sunflower_B}{mask_psnr}{\ensuremath{+}3.26}{0.17}{3}
\resultdef{evgain/sunflower_B}{psnr}{\ensuremath{+}1.26}{0.10}{3}
\resultdef{evgain/sunflower_C}{mask_psnr}{\ensuremath{+}5.27}{0.11}{2}
\resultdef{evgain/sunflower_C}{psnr}{\ensuremath{+}3.28}{0.03}{2}
\resultdef{evgain/sunflower_D}{mask_psnr}{\ensuremath{+}2.27}{0.04}{2}
\resultdef{evgain/sunflower_D}{psnr}{\ensuremath{+}2.35}{0.15}{2}
\resultdef{evonly/bird_E0_smoke_evonly}{iter_ms_p50}{278}{}{1}
\resultdef{evonly/bird_E0_smoke_evonly}{iter_ms_p95}{563}{}{1}
\resultdef{evonly/bird_E0_smoke_evonly}{n_dynamic}{15893}{}{1}
\resultdef{evonly/bird_E0_smoke_evonly}{n_static}{1}{}{1}
\resultdef{evonly/bird_E0_smoke_evonly}{train_minutes}{2}{}{1}
\resultdef{evonly/bird_E_smoke_evonly}{iter_ms_p50}{311}{}{1}
\resultdef{evonly/bird_E_smoke_evonly}{iter_ms_p95}{614}{}{1}
\resultdef{evonly/bird_E_smoke_evonly}{lpips}{0.384}{}{1}
\resultdef{evonly/bird_E_smoke_evonly}{mask_lpips}{0.487}{}{1}
\resultdef{evonly/bird_E_smoke_evonly}{mask_psnr}{16.20}{}{1}
\resultdef{evonly/bird_E_smoke_evonly}{mask_ssim}{0.674}{}{1}
\resultdef{evonly/bird_E_smoke_evonly}{n_dynamic}{51144}{}{1}
\resultdef{evonly/bird_E_smoke_evonly}{n_static}{1}{}{1}
\resultdef{evonly/bird_E_smoke_evonly}{psnr}{14.15}{}{1}
\resultdef{evonly/bird_E_smoke_evonly}{ssim}{0.756}{}{1}
\resultdef{evonly/bird_E_smoke_evonly}{train_minutes}{2}{}{1}
\resultdef{evonly2/bird_E0_smoke_evonly}{iter_ms_p50}{278}{}{1}
\resultdef{evonly2/bird_E0_smoke_evonly}{iter_ms_p95}{563}{}{1}
\resultdef{evonly2/bird_E0_smoke_evonly}{n_dynamic}{15893}{}{1}
\resultdef{evonly2/bird_E0_smoke_evonly}{n_static}{1}{}{1}
\resultdef{evonly2/bird_E0_smoke_evonly}{train_minutes}{2}{}{1}
\resultdef{evonly2/bird_E_smoke_evonly}{iter_ms_p50}{311}{}{1}
\resultdef{evonly2/bird_E_smoke_evonly}{iter_ms_p95}{614}{}{1}
\resultdef{evonly2/bird_E_smoke_evonly}{lpips}{0.384}{}{1}
\resultdef{evonly2/bird_E_smoke_evonly}{mask_lpips}{0.487}{}{1}
\resultdef{evonly2/bird_E_smoke_evonly}{mask_psnr}{16.20}{}{1}
\resultdef{evonly2/bird_E_smoke_evonly}{mask_ssim}{0.674}{}{1}
\resultdef{evonly2/bird_E_smoke_evonly}{n_dynamic}{51144}{}{1}
\resultdef{evonly2/bird_E_smoke_evonly}{n_static}{1}{}{1}
\resultdef{evonly2/bird_E_smoke_evonly}{psnr}{14.15}{}{1}
\resultdef{evonly2/bird_E_smoke_evonly}{ssim}{0.756}{}{1}
\resultdef{evonly2/bird_E_smoke_evonly}{train_minutes}{2}{}{1}
\resultdef{excavator_A_bases}{iter_ms_p50}{22}{0}{3}
\resultdef{excavator_A_bases}{iter_ms_p95}{24}{0}{3}
\resultdef{excavator_A_bases}{lpips}{0.062}{0.001}{3}
\resultdef{excavator_A_bases}{mask_lpips}{0.086}{0.000}{3}
\resultdef{excavator_A_bases}{mask_psnr}{24.93}{0.32}{3}
\resultdef{excavator_A_bases}{mask_ssim}{0.824}{0.003}{3}
\resultdef{excavator_A_bases}{mid_lpips}{0.062}{0.001}{3}
\resultdef{excavator_A_bases}{mid_mask_lpips}{0.087}{0.001}{3}
\resultdef{excavator_A_bases}{mid_mask_psnr}{24.97}{0.34}{3}
\resultdef{excavator_A_bases}{mid_mask_ssim}{0.824}{0.004}{3}
\resultdef{excavator_A_bases}{mid_psnr}{30.75}{0.28}{3}
\resultdef{excavator_A_bases}{mid_ssim}{0.929}{0.001}{3}
\resultdef{excavator_A_bases}{n_dynamic}{36273}{574}{3}
\resultdef{excavator_A_bases}{n_static}{33864}{742}{3}
\resultdef{excavator_A_bases}{psnr}{30.69}{0.24}{3}
\resultdef{excavator_A_bases}{ssim}{0.929}{0.001}{3}
\resultdef{excavator_A_bases}{train_minutes}{11}{0}{3}
\resultdef{excavator_A_bases-evhuber}{iter_ms_p50}{90}{0}{3}
\resultdef{excavator_A_bases-evhuber}{iter_ms_p95}{106}{1}{3}
\resultdef{excavator_A_bases-evhuber}{lpips}{0.060}{0.001}{3}
\resultdef{excavator_A_bases-evhuber}{mask_lpips}{0.080}{0.001}{3}
\resultdef{excavator_A_bases-evhuber}{mask_psnr}{27.78}{0.21}{3}
\resultdef{excavator_A_bases-evhuber}{mask_ssim}{0.847}{0.004}{3}
\resultdef{excavator_A_bases-evhuber}{mid_lpips}{0.059}{0.000}{3}
\resultdef{excavator_A_bases-evhuber}{mid_mask_lpips}{0.080}{0.002}{3}
\resultdef{excavator_A_bases-evhuber}{mid_mask_psnr}{27.92}{0.18}{3}
\resultdef{excavator_A_bases-evhuber}{mid_mask_ssim}{0.848}{0.003}{3}
\resultdef{excavator_A_bases-evhuber}{mid_psnr}{33.21}{0.15}{3}
\resultdef{excavator_A_bases-evhuber}{mid_ssim}{0.935}{0.001}{3}
\resultdef{excavator_A_bases-evhuber}{n_dynamic}{38664}{771}{3}
\resultdef{excavator_A_bases-evhuber}{n_static}{38244}{2336}{3}
\resultdef{excavator_A_bases-evhuber}{psnr}{33.06}{0.20}{3}
\resultdef{excavator_A_bases-evhuber}{ssim}{0.934}{0.001}{3}
\resultdef{excavator_A_bases-evhuber}{train_minutes}{40}{0}{3}
\resultdef{excavator_A_bases-evhuber-cgrad}{iter_ms_p50}{86}{1}{3}
\resultdef{excavator_A_bases-evhuber-cgrad}{iter_ms_p95}{101}{2}{3}
\resultdef{excavator_A_bases-evhuber-cgrad}{lpips}{0.058}{0.001}{3}
\resultdef{excavator_A_bases-evhuber-cgrad}{mask_lpips}{0.079}{0.002}{3}
\resultdef{excavator_A_bases-evhuber-cgrad}{mask_psnr}{28.01}{0.17}{3}
\resultdef{excavator_A_bases-evhuber-cgrad}{mask_ssim}{0.850}{0.002}{3}
\resultdef{excavator_A_bases-evhuber-cgrad}{mid_lpips}{0.058}{0.001}{3}
\resultdef{excavator_A_bases-evhuber-cgrad}{mid_mask_lpips}{0.080}{0.003}{3}
\resultdef{excavator_A_bases-evhuber-cgrad}{mid_mask_psnr}{28.07}{0.22}{3}
\resultdef{excavator_A_bases-evhuber-cgrad}{mid_mask_ssim}{0.850}{0.003}{3}
\resultdef{excavator_A_bases-evhuber-cgrad}{mid_psnr}{33.38}{0.16}{3}
\resultdef{excavator_A_bases-evhuber-cgrad}{mid_ssim}{0.936}{0.000}{3}
\resultdef{excavator_A_bases-evhuber-cgrad}{n_dynamic}{39760}{2049}{3}
\resultdef{excavator_A_bases-evhuber-cgrad}{n_static}{38530}{1559}{3}
\resultdef{excavator_A_bases-evhuber-cgrad}{psnr}{33.31}{0.14}{3}
\resultdef{excavator_A_bases-evhuber-cgrad}{ssim}{0.935}{0.001}{3}
\resultdef{excavator_A_bases-evhuber-cgrad}{train_minutes}{39}{0}{3}
\resultdef{excavator_A_bases-evtides}{iter_ms_p50}{93}{1}{3}
\resultdef{excavator_A_bases-evtides}{iter_ms_p95}{108}{1}{3}
\resultdef{excavator_A_bases-evtides}{lpips}{0.074}{0.002}{3}
\resultdef{excavator_A_bases-evtides}{mask_lpips}{0.108}{0.003}{3}
\resultdef{excavator_A_bases-evtides}{mask_psnr}{27.73}{0.30}{3}
\resultdef{excavator_A_bases-evtides}{mask_ssim}{0.839}{0.004}{3}
\resultdef{excavator_A_bases-evtides}{mid_lpips}{0.074}{0.002}{3}
\resultdef{excavator_A_bases-evtides}{mid_mask_lpips}{0.109}{0.003}{3}
\resultdef{excavator_A_bases-evtides}{mid_mask_psnr}{27.75}{0.30}{3}
\resultdef{excavator_A_bases-evtides}{mid_mask_ssim}{0.839}{0.004}{3}
\resultdef{excavator_A_bases-evtides}{mid_psnr}{32.67}{0.29}{3}
\resultdef{excavator_A_bases-evtides}{mid_ssim}{0.930}{0.001}{3}
\resultdef{excavator_A_bases-evtides}{n_dynamic}{39904}{1184}{3}
\resultdef{excavator_A_bases-evtides}{n_static}{38618}{965}{3}
\resultdef{excavator_A_bases-evtides}{psnr}{32.64}{0.28}{3}
\resultdef{excavator_A_bases-evtides}{ssim}{0.929}{0.001}{3}
\resultdef{excavator_A_bases-evtides}{train_minutes}{42}{0}{3}
\resultdef{excavator_A_bases-evtides-cgrad}{iter_ms_p50}{92}{1}{3}
\resultdef{excavator_A_bases-evtides-cgrad}{iter_ms_p95}{106}{1}{3}
\resultdef{excavator_A_bases-evtides-cgrad}{lpips}{0.072}{0.000}{3}
\resultdef{excavator_A_bases-evtides-cgrad}{mask_lpips}{0.104}{0.002}{3}
\resultdef{excavator_A_bases-evtides-cgrad}{mask_psnr}{28.04}{0.05}{3}
\resultdef{excavator_A_bases-evtides-cgrad}{mask_ssim}{0.845}{0.001}{3}
\resultdef{excavator_A_bases-evtides-cgrad}{mid_lpips}{0.072}{0.000}{3}
\resultdef{excavator_A_bases-evtides-cgrad}{mid_mask_lpips}{0.105}{0.002}{3}
\resultdef{excavator_A_bases-evtides-cgrad}{mid_mask_psnr}{28.11}{0.04}{3}
\resultdef{excavator_A_bases-evtides-cgrad}{mid_mask_ssim}{0.845}{0.001}{3}
\resultdef{excavator_A_bases-evtides-cgrad}{mid_psnr}{33.17}{0.01}{3}
\resultdef{excavator_A_bases-evtides-cgrad}{mid_ssim}{0.933}{0.000}{3}
\resultdef{excavator_A_bases-evtides-cgrad}{n_dynamic}{38647}{2062}{3}
\resultdef{excavator_A_bases-evtides-cgrad}{n_static}{37633}{2371}{3}
\resultdef{excavator_A_bases-evtides-cgrad}{psnr}{33.09}{0.07}{3}
\resultdef{excavator_A_bases-evtides-cgrad}{ssim}{0.932}{0.000}{3}
\resultdef{excavator_A_bases-evtides-cgrad}{train_minutes}{41}{0}{3}
\resultdef{excavator_B_bases}{iter_ms_p50}{21}{0}{3}
\resultdef{excavator_B_bases}{iter_ms_p95}{24}{0}{3}
\resultdef{excavator_B_bases}{lpips}{0.061}{0.002}{3}
\resultdef{excavator_B_bases}{mask_lpips}{0.084}{0.002}{3}
\resultdef{excavator_B_bases}{mask_psnr}{25.51}{0.09}{3}
\resultdef{excavator_B_bases}{mask_ssim}{0.813}{0.001}{3}
\resultdef{excavator_B_bases}{mid_lpips}{0.066}{0.001}{3}
\resultdef{excavator_B_bases}{mid_mask_lpips}{0.093}{0.001}{3}
\resultdef{excavator_B_bases}{mid_mask_psnr}{25.04}{0.24}{3}
\resultdef{excavator_B_bases}{mid_mask_ssim}{0.809}{0.003}{3}
\resultdef{excavator_B_bases}{mid_psnr}{30.52}{0.22}{3}
\resultdef{excavator_B_bases}{mid_ssim}{0.926}{0.001}{3}
\resultdef{excavator_B_bases}{n_dynamic}{31739}{2745}{3}
\resultdef{excavator_B_bases}{n_static}{41513}{3102}{3}
\resultdef{excavator_B_bases}{psnr}{31.02}{0.15}{3}
\resultdef{excavator_B_bases}{ssim}{0.928}{0.001}{3}
\resultdef{excavator_B_bases}{train_minutes}{11}{0}{3}
\resultdef{excavator_B_bases-evhuber}{iter_ms_p50}{90}{1}{3}
\resultdef{excavator_B_bases-evhuber}{iter_ms_p95}{104}{1}{3}
\resultdef{excavator_B_bases-evhuber}{lpips}{0.071}{0.003}{3}
\resultdef{excavator_B_bases-evhuber}{mask_lpips}{0.097}{0.005}{3}
\resultdef{excavator_B_bases-evhuber}{mask_psnr}{27.79}{0.13}{3}
\resultdef{excavator_B_bases-evhuber}{mask_ssim}{0.821}{0.004}{3}
\resultdef{excavator_B_bases-evhuber}{mid_lpips}{0.076}{0.003}{3}
\resultdef{excavator_B_bases-evhuber}{mid_mask_lpips}{0.106}{0.004}{3}
\resultdef{excavator_B_bases-evhuber}{mid_mask_psnr}{27.07}{0.11}{3}
\resultdef{excavator_B_bases-evhuber}{mid_mask_ssim}{0.804}{0.003}{3}
\resultdef{excavator_B_bases-evhuber}{mid_psnr}{32.17}{0.19}{3}
\resultdef{excavator_B_bases-evhuber}{mid_ssim}{0.917}{0.002}{3}
\resultdef{excavator_B_bases-evhuber}{n_dynamic}{34371}{1736}{3}
\resultdef{excavator_B_bases-evhuber}{n_static}{44608}{3072}{3}
\resultdef{excavator_B_bases-evhuber}{psnr}{32.80}{0.18}{3}
\resultdef{excavator_B_bases-evhuber}{ssim}{0.922}{0.001}{3}
\resultdef{excavator_B_bases-evhuber}{train_minutes}{40}{0}{3}
\resultdef{excavator_B_bases-evhuber-cgrad}{iter_ms_p50}{87}{1}{3}
\resultdef{excavator_B_bases-evhuber-cgrad}{iter_ms_p95}{101}{1}{3}
\resultdef{excavator_B_bases-evhuber-cgrad}{lpips}{0.068}{0.001}{3}
\resultdef{excavator_B_bases-evhuber-cgrad}{mask_lpips}{0.093}{0.002}{3}
\resultdef{excavator_B_bases-evhuber-cgrad}{mask_psnr}{28.04}{0.15}{3}
\resultdef{excavator_B_bases-evhuber-cgrad}{mask_ssim}{0.826}{0.002}{3}
\resultdef{excavator_B_bases-evhuber-cgrad}{mid_lpips}{0.075}{0.001}{3}
\resultdef{excavator_B_bases-evhuber-cgrad}{mid_mask_lpips}{0.104}{0.002}{3}
\resultdef{excavator_B_bases-evhuber-cgrad}{mid_mask_psnr}{27.15}{0.16}{3}
\resultdef{excavator_B_bases-evhuber-cgrad}{mid_mask_ssim}{0.806}{0.003}{3}
\resultdef{excavator_B_bases-evhuber-cgrad}{mid_psnr}{32.29}{0.16}{3}
\resultdef{excavator_B_bases-evhuber-cgrad}{mid_ssim}{0.918}{0.001}{3}
\resultdef{excavator_B_bases-evhuber-cgrad}{n_dynamic}{33083}{2238}{3}
\resultdef{excavator_B_bases-evhuber-cgrad}{n_static}{46564}{1885}{3}
\resultdef{excavator_B_bases-evhuber-cgrad}{psnr}{33.09}{0.12}{3}
\resultdef{excavator_B_bases-evhuber-cgrad}{ssim}{0.924}{0.000}{3}
\resultdef{excavator_B_bases-evhuber-cgrad}{train_minutes}{39}{0}{3}
\resultdef{excavator_B_bases-evtides}{iter_ms_p50}{94}{1}{3}
\resultdef{excavator_B_bases-evtides}{iter_ms_p95}{109}{1}{3}
\resultdef{excavator_B_bases-evtides}{lpips}{0.084}{0.001}{3}
\resultdef{excavator_B_bases-evtides}{mask_lpips}{0.122}{0.001}{3}
\resultdef{excavator_B_bases-evtides}{mask_psnr}{27.92}{0.07}{3}
\resultdef{excavator_B_bases-evtides}{mask_ssim}{0.827}{0.002}{3}
\resultdef{excavator_B_bases-evtides}{mid_lpips}{0.088}{0.001}{3}
\resultdef{excavator_B_bases-evtides}{mid_mask_lpips}{0.129}{0.000}{3}
\resultdef{excavator_B_bases-evtides}{mid_mask_psnr}{27.51}{0.14}{3}
\resultdef{excavator_B_bases-evtides}{mid_mask_ssim}{0.817}{0.002}{3}
\resultdef{excavator_B_bases-evtides}{mid_psnr}{32.31}{0.10}{3}
\resultdef{excavator_B_bases-evtides}{mid_ssim}{0.919}{0.000}{3}
\resultdef{excavator_B_bases-evtides}{n_dynamic}{33633}{3221}{3}
\resultdef{excavator_B_bases-evtides}{n_static}{44361}{3538}{3}
\resultdef{excavator_B_bases-evtides}{psnr}{32.65}{0.05}{3}
\resultdef{excavator_B_bases-evtides}{ssim}{0.923}{0.000}{3}
\resultdef{excavator_B_bases-evtides}{train_minutes}{42}{0}{3}
\resultdef{excavator_B_bases-evtides-cgrad}{iter_ms_p50}{91}{1}{3}
\resultdef{excavator_B_bases-evtides-cgrad}{iter_ms_p95}{106}{1}{3}
\resultdef{excavator_B_bases-evtides-cgrad}{lpips}{0.080}{0.001}{3}
\resultdef{excavator_B_bases-evtides-cgrad}{mask_lpips}{0.115}{0.002}{3}
\resultdef{excavator_B_bases-evtides-cgrad}{mask_psnr}{28.32}{0.08}{3}
\resultdef{excavator_B_bases-evtides-cgrad}{mask_ssim}{0.834}{0.002}{3}
\resultdef{excavator_B_bases-evtides-cgrad}{mid_lpips}{0.084}{0.001}{3}
\resultdef{excavator_B_bases-evtides-cgrad}{mid_mask_lpips}{0.123}{0.002}{3}
\resultdef{excavator_B_bases-evtides-cgrad}{mid_mask_psnr}{27.87}{0.07}{3}
\resultdef{excavator_B_bases-evtides-cgrad}{mid_mask_ssim}{0.824}{0.002}{3}
\resultdef{excavator_B_bases-evtides-cgrad}{mid_psnr}{32.73}{0.10}{3}
\resultdef{excavator_B_bases-evtides-cgrad}{mid_ssim}{0.923}{0.001}{3}
\resultdef{excavator_B_bases-evtides-cgrad}{n_dynamic}{32207}{3368}{3}
\resultdef{excavator_B_bases-evtides-cgrad}{n_static}{43242}{2882}{3}
\resultdef{excavator_B_bases-evtides-cgrad}{psnr}{33.12}{0.09}{3}
\resultdef{excavator_B_bases-evtides-cgrad}{ssim}{0.926}{0.001}{3}
\resultdef{excavator_B_bases-evtides-cgrad}{train_minutes}{41}{0}{3}
\resultdef{excavator_B_bases-evtidesnoise}{iter_ms_p50}{80}{2}{3}
\resultdef{excavator_B_bases-evtidesnoise}{iter_ms_p95}{91}{2}{3}
\resultdef{excavator_B_bases-evtidesnoise}{lpips}{0.079}{0.000}{3}
\resultdef{excavator_B_bases-evtidesnoise}{mask_lpips}{0.114}{0.001}{3}
\resultdef{excavator_B_bases-evtidesnoise}{mask_psnr}{28.17}{0.12}{3}
\resultdef{excavator_B_bases-evtidesnoise}{mask_ssim}{0.831}{0.002}{3}
\resultdef{excavator_B_bases-evtidesnoise}{mid_lpips}{0.085}{0.001}{3}
\resultdef{excavator_B_bases-evtidesnoise}{mid_mask_lpips}{0.123}{0.002}{3}
\resultdef{excavator_B_bases-evtidesnoise}{mid_mask_psnr}{27.67}{0.15}{3}
\resultdef{excavator_B_bases-evtidesnoise}{mid_mask_ssim}{0.819}{0.003}{3}
\resultdef{excavator_B_bases-evtidesnoise}{mid_psnr}{32.48}{0.16}{3}
\resultdef{excavator_B_bases-evtidesnoise}{mid_ssim}{0.920}{0.001}{3}
\resultdef{excavator_B_bases-evtidesnoise}{n_dynamic}{34935}{1122}{3}
\resultdef{excavator_B_bases-evtidesnoise}{n_static}{42043}{430}{3}
\resultdef{excavator_B_bases-evtidesnoise}{psnr}{32.92}{0.13}{3}
\resultdef{excavator_B_bases-evtidesnoise}{ssim}{0.924}{0.001}{3}
\resultdef{excavator_B_bases-evtidesnoise}{train_minutes}{36}{1}{3}
\resultdef{excavator_B_mlp-evanchor}{iter_ms_p50}{68}{13}{3}
\resultdef{excavator_B_mlp-evanchor}{iter_ms_p95}{89}{14}{3}
\resultdef{excavator_B_mlp-evanchor}{lpips}{0.095}{0.004}{3}
\resultdef{excavator_B_mlp-evanchor}{mask_lpips}{0.146}{0.008}{3}
\resultdef{excavator_B_mlp-evanchor}{mask_psnr}{26.84}{0.13}{3}
\resultdef{excavator_B_mlp-evanchor}{mask_ssim}{0.809}{0.001}{3}
\resultdef{excavator_B_mlp-evanchor}{mid_lpips}{0.096}{0.004}{3}
\resultdef{excavator_B_mlp-evanchor}{mid_mask_lpips}{0.149}{0.008}{3}
\resultdef{excavator_B_mlp-evanchor}{mid_mask_psnr}{26.67}{0.13}{3}
\resultdef{excavator_B_mlp-evanchor}{mid_mask_ssim}{0.805}{0.002}{3}
\resultdef{excavator_B_mlp-evanchor}{mid_psnr}{31.71}{0.11}{3}
\resultdef{excavator_B_mlp-evanchor}{mid_ssim}{0.919}{0.001}{3}
\resultdef{excavator_B_mlp-evanchor}{n_dynamic}{22143}{13860}{3}
\resultdef{excavator_B_mlp-evanchor}{n_static}{83711}{15176}{3}
\resultdef{excavator_B_mlp-evanchor}{psnr}{31.83}{0.11}{3}
\resultdef{excavator_B_mlp-evanchor}{ssim}{0.920}{0.001}{3}
\resultdef{excavator_B_mlp-evanchor}{train_minutes}{32}{5}{3}
\resultdef{excavator_B_mlp-evanchor-cgrad}{iter_ms_p50}{71}{5}{3}
\resultdef{excavator_B_mlp-evanchor-cgrad}{iter_ms_p95}{90}{3}{3}
\resultdef{excavator_B_mlp-evanchor-cgrad}{lpips}{0.086}{0.001}{3}
\resultdef{excavator_B_mlp-evanchor-cgrad}{mask_lpips}{0.129}{0.002}{3}
\resultdef{excavator_B_mlp-evanchor-cgrad}{mask_psnr}{27.67}{0.13}{3}
\resultdef{excavator_B_mlp-evanchor-cgrad}{mask_ssim}{0.824}{0.002}{3}
\resultdef{excavator_B_mlp-evanchor-cgrad}{mid_lpips}{0.087}{0.001}{3}
\resultdef{excavator_B_mlp-evanchor-cgrad}{mid_mask_lpips}{0.132}{0.002}{3}
\resultdef{excavator_B_mlp-evanchor-cgrad}{mid_mask_psnr}{27.45}{0.18}{3}
\resultdef{excavator_B_mlp-evanchor-cgrad}{mid_mask_ssim}{0.819}{0.003}{3}
\resultdef{excavator_B_mlp-evanchor-cgrad}{mid_psnr}{32.53}{0.16}{3}
\resultdef{excavator_B_mlp-evanchor-cgrad}{mid_ssim}{0.925}{0.001}{3}
\resultdef{excavator_B_mlp-evanchor-cgrad}{n_dynamic}{28377}{5132}{3}
\resultdef{excavator_B_mlp-evanchor-cgrad}{n_static}{73423}{5674}{3}
\resultdef{excavator_B_mlp-evanchor-cgrad}{psnr}{32.70}{0.11}{3}
\resultdef{excavator_B_mlp-evanchor-cgrad}{ssim}{0.927}{0.001}{3}
\resultdef{excavator_B_mlp-evanchor-cgrad}{train_minutes}{33}{2}{3}
\resultdef{excavator_C_bases}{iter_ms_p50}{21}{0}{3}
\resultdef{excavator_C_bases}{iter_ms_p95}{24}{0}{3}
\resultdef{excavator_C_bases}{lpips}{0.100}{0.005}{3}
\resultdef{excavator_C_bases}{mask_lpips}{0.150}{0.007}{3}
\resultdef{excavator_C_bases}{mask_psnr}{20.28}{0.39}{3}
\resultdef{excavator_C_bases}{mask_ssim}{0.737}{0.006}{3}
\resultdef{excavator_C_bases}{mid_lpips}{0.126}{0.005}{3}
\resultdef{excavator_C_bases}{mid_mask_lpips}{0.194}{0.003}{3}
\resultdef{excavator_C_bases}{mid_mask_psnr}{18.52}{0.48}{3}
\resultdef{excavator_C_bases}{mid_mask_ssim}{0.709}{0.012}{3}
\resultdef{excavator_C_bases}{mid_psnr}{24.00}{0.44}{3}
\resultdef{excavator_C_bases}{mid_ssim}{0.889}{0.003}{3}
\resultdef{excavator_C_bases}{n_dynamic}{28893}{4959}{3}
\resultdef{excavator_C_bases}{n_static}{49671}{8221}{3}
\resultdef{excavator_C_bases}{psnr}{25.86}{0.45}{3}
\resultdef{excavator_C_bases}{ssim}{0.901}{0.002}{3}
\resultdef{excavator_C_bases}{train_minutes}{11}{0}{3}
\resultdef{excavator_C_bases-evhuber}{iter_ms_p50}{91}{1}{3}
\resultdef{excavator_C_bases-evhuber}{iter_ms_p95}{106}{1}{3}
\resultdef{excavator_C_bases-evhuber}{lpips}{0.083}{0.002}{3}
\resultdef{excavator_C_bases-evhuber}{mask_lpips}{0.120}{0.003}{3}
\resultdef{excavator_C_bases-evhuber}{mask_psnr}{26.40}{0.14}{3}
\resultdef{excavator_C_bases-evhuber}{mask_ssim}{0.786}{0.003}{3}
\resultdef{excavator_C_bases-evhuber}{mid_lpips}{0.099}{0.002}{3}
\resultdef{excavator_C_bases-evhuber}{mid_mask_lpips}{0.146}{0.001}{3}
\resultdef{excavator_C_bases-evhuber}{mid_mask_psnr}{25.13}{0.03}{3}
\resultdef{excavator_C_bases-evhuber}{mid_mask_ssim}{0.761}{0.002}{3}
\resultdef{excavator_C_bases-evhuber}{mid_psnr}{30.33}{0.09}{3}
\resultdef{excavator_C_bases-evhuber}{mid_ssim}{0.902}{0.001}{3}
\resultdef{excavator_C_bases-evhuber}{n_dynamic}{37577}{3584}{3}
\resultdef{excavator_C_bases-evhuber}{n_static}{52347}{484}{3}
\resultdef{excavator_C_bases-evhuber}{psnr}{31.45}{0.19}{3}
\resultdef{excavator_C_bases-evhuber}{ssim}{0.910}{0.001}{3}
\resultdef{excavator_C_bases-evhuber}{train_minutes}{40}{0}{3}
\resultdef{excavator_C_bases-evhuber-cgrad}{iter_ms_p50}{88}{2}{3}
\resultdef{excavator_C_bases-evhuber-cgrad}{iter_ms_p95}{104}{2}{3}
\resultdef{excavator_C_bases-evhuber-cgrad}{lpips}{0.081}{0.003}{3}
\resultdef{excavator_C_bases-evhuber-cgrad}{mask_lpips}{0.115}{0.003}{3}
\resultdef{excavator_C_bases-evhuber-cgrad}{mask_psnr}{26.59}{0.13}{3}
\resultdef{excavator_C_bases-evhuber-cgrad}{mask_ssim}{0.790}{0.001}{3}
\resultdef{excavator_C_bases-evhuber-cgrad}{mid_lpips}{0.099}{0.004}{3}
\resultdef{excavator_C_bases-evhuber-cgrad}{mid_mask_lpips}{0.145}{0.004}{3}
\resultdef{excavator_C_bases-evhuber-cgrad}{mid_mask_psnr}{25.07}{0.07}{3}
\resultdef{excavator_C_bases-evhuber-cgrad}{mid_mask_ssim}{0.762}{0.001}{3}
\resultdef{excavator_C_bases-evhuber-cgrad}{mid_psnr}{30.30}{0.08}{3}
\resultdef{excavator_C_bases-evhuber-cgrad}{mid_ssim}{0.903}{0.001}{3}
\resultdef{excavator_C_bases-evhuber-cgrad}{n_dynamic}{35455}{3534}{3}
\resultdef{excavator_C_bases-evhuber-cgrad}{n_static}{51075}{3214}{3}
\resultdef{excavator_C_bases-evhuber-cgrad}{psnr}{31.69}{0.16}{3}
\resultdef{excavator_C_bases-evhuber-cgrad}{ssim}{0.912}{0.001}{3}
\resultdef{excavator_C_bases-evhuber-cgrad}{train_minutes}{40}{1}{3}
\resultdef{excavator_C_bases-evhuber-cgrad-bidir}{iter_ms_p50}{90}{1}{3}
\resultdef{excavator_C_bases-evhuber-cgrad-bidir}{iter_ms_p95}{105}{1}{3}
\resultdef{excavator_C_bases-evhuber-cgrad-bidir}{lpips}{0.083}{0.002}{3}
\resultdef{excavator_C_bases-evhuber-cgrad-bidir}{mask_lpips}{0.118}{0.002}{3}
\resultdef{excavator_C_bases-evhuber-cgrad-bidir}{mask_psnr}{26.54}{0.12}{3}
\resultdef{excavator_C_bases-evhuber-cgrad-bidir}{mask_ssim}{0.787}{0.004}{3}
\resultdef{excavator_C_bases-evhuber-cgrad-bidir}{mid_lpips}{0.099}{0.003}{3}
\resultdef{excavator_C_bases-evhuber-cgrad-bidir}{mid_mask_lpips}{0.148}{0.003}{3}
\resultdef{excavator_C_bases-evhuber-cgrad-bidir}{mid_mask_psnr}{25.04}{0.18}{3}
\resultdef{excavator_C_bases-evhuber-cgrad-bidir}{mid_mask_ssim}{0.759}{0.006}{3}
\resultdef{excavator_C_bases-evhuber-cgrad-bidir}{mid_psnr}{30.27}{0.19}{3}
\resultdef{excavator_C_bases-evhuber-cgrad-bidir}{mid_ssim}{0.903}{0.002}{3}
\resultdef{excavator_C_bases-evhuber-cgrad-bidir}{n_dynamic}{30911}{4242}{3}
\resultdef{excavator_C_bases-evhuber-cgrad-bidir}{n_static}{51464}{2953}{3}
\resultdef{excavator_C_bases-evhuber-cgrad-bidir}{psnr}{31.61}{0.13}{3}
\resultdef{excavator_C_bases-evhuber-cgrad-bidir}{ssim}{0.911}{0.002}{3}
\resultdef{excavator_C_bases-evhuber-cgrad-bidir}{train_minutes}{40}{0}{3}
\resultdef{excavator_C_bases-evhuber-cgrad-bidir-drop10}{iter_ms_p50}{91}{0}{3}
\resultdef{excavator_C_bases-evhuber-cgrad-bidir-drop10}{iter_ms_p95}{105}{1}{3}
\resultdef{excavator_C_bases-evhuber-cgrad-bidir-drop10}{lpips}{0.093}{0.001}{3}
\resultdef{excavator_C_bases-evhuber-cgrad-bidir-drop10}{mask_lpips}{0.134}{0.002}{3}
\resultdef{excavator_C_bases-evhuber-cgrad-bidir-drop10}{mask_psnr}{25.22}{0.14}{3}
\resultdef{excavator_C_bases-evhuber-cgrad-bidir-drop10}{mask_ssim}{0.762}{0.004}{3}
\resultdef{excavator_C_bases-evhuber-cgrad-bidir-drop10}{mid_lpips}{0.108}{0.000}{3}
\resultdef{excavator_C_bases-evhuber-cgrad-bidir-drop10}{mid_mask_lpips}{0.160}{0.001}{3}
\resultdef{excavator_C_bases-evhuber-cgrad-bidir-drop10}{mid_mask_psnr}{23.92}{0.09}{3}
\resultdef{excavator_C_bases-evhuber-cgrad-bidir-drop10}{mid_mask_ssim}{0.736}{0.003}{3}
\resultdef{excavator_C_bases-evhuber-cgrad-bidir-drop10}{mid_psnr}{29.22}{0.05}{3}
\resultdef{excavator_C_bases-evhuber-cgrad-bidir-drop10}{mid_ssim}{0.895}{0.001}{3}
\resultdef{excavator_C_bases-evhuber-cgrad-bidir-drop10}{n_dynamic}{29012}{1764}{3}
\resultdef{excavator_C_bases-evhuber-cgrad-bidir-drop10}{n_static}{52927}{3557}{3}
\resultdef{excavator_C_bases-evhuber-cgrad-bidir-drop10}{psnr}{30.38}{0.10}{3}
\resultdef{excavator_C_bases-evhuber-cgrad-bidir-drop10}{ssim}{0.903}{0.002}{3}
\resultdef{excavator_C_bases-evhuber-cgrad-bidir-drop10}{train_minutes}{41}{0}{3}
\resultdef{excavator_C_bases-evhuber-cgrad-drop10}{iter_ms_p50}{87}{0}{3}
\resultdef{excavator_C_bases-evhuber-cgrad-drop10}{iter_ms_p95}{102}{0}{3}
\resultdef{excavator_C_bases-evhuber-cgrad-drop10}{lpips}{0.088}{0.001}{3}
\resultdef{excavator_C_bases-evhuber-cgrad-drop10}{mask_lpips}{0.126}{0.002}{3}
\resultdef{excavator_C_bases-evhuber-cgrad-drop10}{mask_psnr}{25.40}{0.08}{3}
\resultdef{excavator_C_bases-evhuber-cgrad-drop10}{mask_ssim}{0.772}{0.001}{3}
\resultdef{excavator_C_bases-evhuber-cgrad-drop10}{mid_lpips}{0.107}{0.002}{3}
\resultdef{excavator_C_bases-evhuber-cgrad-drop10}{mid_mask_lpips}{0.156}{0.001}{3}
\resultdef{excavator_C_bases-evhuber-cgrad-drop10}{mid_mask_psnr}{23.81}{0.03}{3}
\resultdef{excavator_C_bases-evhuber-cgrad-drop10}{mid_mask_ssim}{0.744}{0.000}{3}
\resultdef{excavator_C_bases-evhuber-cgrad-drop10}{mid_psnr}{29.08}{0.10}{3}
\resultdef{excavator_C_bases-evhuber-cgrad-drop10}{mid_ssim}{0.898}{0.002}{3}
\resultdef{excavator_C_bases-evhuber-cgrad-drop10}{n_dynamic}{30127}{3224}{3}
\resultdef{excavator_C_bases-evhuber-cgrad-drop10}{n_static}{55196}{2720}{3}
\resultdef{excavator_C_bases-evhuber-cgrad-drop10}{psnr}{30.56}{0.17}{3}
\resultdef{excavator_C_bases-evhuber-cgrad-drop10}{ssim}{0.907}{0.002}{3}
\resultdef{excavator_C_bases-evhuber-cgrad-drop10}{train_minutes}{39}{0}{3}
\resultdef{excavator_C_bases-evhuber-drop10}{iter_ms_p50}{81}{1}{3}
\resultdef{excavator_C_bases-evhuber-drop10}{iter_ms_p95}{93}{1}{3}
\resultdef{excavator_C_bases-evhuber-drop10}{lpips}{0.094}{0.001}{3}
\resultdef{excavator_C_bases-evhuber-drop10}{mask_lpips}{0.135}{0.003}{3}
\resultdef{excavator_C_bases-evhuber-drop10}{mask_psnr}{25.05}{0.04}{3}
\resultdef{excavator_C_bases-evhuber-drop10}{mask_ssim}{0.761}{0.002}{3}
\resultdef{excavator_C_bases-evhuber-drop10}{mid_lpips}{0.112}{0.001}{3}
\resultdef{excavator_C_bases-evhuber-drop10}{mid_mask_lpips}{0.163}{0.007}{3}
\resultdef{excavator_C_bases-evhuber-drop10}{mid_mask_psnr}{23.65}{0.24}{3}
\resultdef{excavator_C_bases-evhuber-drop10}{mid_mask_ssim}{0.734}{0.006}{3}
\resultdef{excavator_C_bases-evhuber-drop10}{mid_psnr}{28.92}{0.18}{3}
\resultdef{excavator_C_bases-evhuber-drop10}{mid_ssim}{0.893}{0.001}{3}
\resultdef{excavator_C_bases-evhuber-drop10}{n_dynamic}{39206}{6456}{3}
\resultdef{excavator_C_bases-evhuber-drop10}{n_static}{53789}{4037}{3}
\resultdef{excavator_C_bases-evhuber-drop10}{psnr}{30.18}{0.04}{3}
\resultdef{excavator_C_bases-evhuber-drop10}{ssim}{0.902}{0.001}{3}
\resultdef{excavator_C_bases-evhuber-drop10}{train_minutes}{36}{0}{3}
\resultdef{excavator_C_bases-evtides}{iter_ms_p50}{96}{0}{3}
\resultdef{excavator_C_bases-evtides}{iter_ms_p95}{111}{1}{3}
\resultdef{excavator_C_bases-evtides}{lpips}{0.096}{0.002}{3}
\resultdef{excavator_C_bases-evtides}{mask_lpips}{0.142}{0.002}{3}
\resultdef{excavator_C_bases-evtides}{mask_psnr}{26.52}{0.01}{3}
\resultdef{excavator_C_bases-evtides}{mask_ssim}{0.794}{0.001}{3}
\resultdef{excavator_C_bases-evtides}{mid_lpips}{0.110}{0.004}{3}
\resultdef{excavator_C_bases-evtides}{mid_mask_lpips}{0.166}{0.002}{3}
\resultdef{excavator_C_bases-evtides}{mid_mask_psnr}{25.19}{0.10}{3}
\resultdef{excavator_C_bases-evtides}{mid_mask_ssim}{0.771}{0.003}{3}
\resultdef{excavator_C_bases-evtides}{mid_psnr}{30.19}{0.11}{3}
\resultdef{excavator_C_bases-evtides}{mid_ssim}{0.903}{0.002}{3}
\resultdef{excavator_C_bases-evtides}{n_dynamic}{36173}{5946}{3}
\resultdef{excavator_C_bases-evtides}{n_static}{50294}{5828}{3}
\resultdef{excavator_C_bases-evtides}{psnr}{31.34}{0.06}{3}
\resultdef{excavator_C_bases-evtides}{ssim}{0.911}{0.002}{3}
\resultdef{excavator_C_bases-evtides}{train_minutes}{43}{0}{3}
\resultdef{excavator_C_bases-evtides-cgrad}{iter_ms_p50}{93}{3}{3}
\resultdef{excavator_C_bases-evtides-cgrad}{iter_ms_p95}{107}{2}{3}
\resultdef{excavator_C_bases-evtides-cgrad}{lpips}{0.092}{0.002}{3}
\resultdef{excavator_C_bases-evtides-cgrad}{mask_lpips}{0.135}{0.003}{3}
\resultdef{excavator_C_bases-evtides-cgrad}{mask_psnr}{26.79}{0.08}{3}
\resultdef{excavator_C_bases-evtides-cgrad}{mask_ssim}{0.801}{0.002}{3}
\resultdef{excavator_C_bases-evtides-cgrad}{mid_lpips}{0.106}{0.004}{3}
\resultdef{excavator_C_bases-evtides-cgrad}{mid_mask_lpips}{0.160}{0.005}{3}
\resultdef{excavator_C_bases-evtides-cgrad}{mid_mask_psnr}{25.43}{0.18}{3}
\resultdef{excavator_C_bases-evtides-cgrad}{mid_mask_ssim}{0.779}{0.002}{3}
\resultdef{excavator_C_bases-evtides-cgrad}{mid_psnr}{30.42}{0.26}{3}
\resultdef{excavator_C_bases-evtides-cgrad}{mid_ssim}{0.908}{0.001}{3}
\resultdef{excavator_C_bases-evtides-cgrad}{n_dynamic}{31410}{3300}{3}
\resultdef{excavator_C_bases-evtides-cgrad}{n_static}{50211}{3989}{3}
\resultdef{excavator_C_bases-evtides-cgrad}{psnr}{31.62}{0.13}{3}
\resultdef{excavator_C_bases-evtides-cgrad}{ssim}{0.915}{0.001}{3}
\resultdef{excavator_C_bases-evtides-cgrad}{train_minutes}{42}{1}{3}
\resultdef{excavator_C_bases-evtides-cgrad-bidir}{iter_ms_p50}{94}{2}{3}
\resultdef{excavator_C_bases-evtides-cgrad-bidir}{iter_ms_p95}{109}{2}{3}
\resultdef{excavator_C_bases-evtides-cgrad-bidir}{lpips}{0.093}{0.000}{3}
\resultdef{excavator_C_bases-evtides-cgrad-bidir}{mask_lpips}{0.137}{0.002}{3}
\resultdef{excavator_C_bases-evtides-cgrad-bidir}{mask_psnr}{26.72}{0.17}{3}
\resultdef{excavator_C_bases-evtides-cgrad-bidir}{mask_ssim}{0.799}{0.004}{3}
\resultdef{excavator_C_bases-evtides-cgrad-bidir}{mid_lpips}{0.106}{0.001}{3}
\resultdef{excavator_C_bases-evtides-cgrad-bidir}{mid_mask_lpips}{0.160}{0.002}{3}
\resultdef{excavator_C_bases-evtides-cgrad-bidir}{mid_mask_psnr}{25.55}{0.16}{3}
\resultdef{excavator_C_bases-evtides-cgrad-bidir}{mid_mask_ssim}{0.777}{0.005}{3}
\resultdef{excavator_C_bases-evtides-cgrad-bidir}{mid_psnr}{30.53}{0.15}{3}
\resultdef{excavator_C_bases-evtides-cgrad-bidir}{mid_ssim}{0.907}{0.001}{3}
\resultdef{excavator_C_bases-evtides-cgrad-bidir}{n_dynamic}{34043}{5333}{3}
\resultdef{excavator_C_bases-evtides-cgrad-bidir}{n_static}{49207}{4825}{3}
\resultdef{excavator_C_bases-evtides-cgrad-bidir}{psnr}{31.54}{0.13}{3}
\resultdef{excavator_C_bases-evtides-cgrad-bidir}{ssim}{0.914}{0.001}{3}
\resultdef{excavator_C_bases-evtides-cgrad-bidir}{train_minutes}{42}{1}{3}
\resultdef{excavator_C_bases-evtides-cgrad-bidir-drop10}{iter_ms_p50}{94}{2}{3}
\resultdef{excavator_C_bases-evtides-cgrad-bidir-drop10}{iter_ms_p95}{110}{2}{3}
\resultdef{excavator_C_bases-evtides-cgrad-bidir-drop10}{lpips}{0.101}{0.001}{3}
\resultdef{excavator_C_bases-evtides-cgrad-bidir-drop10}{mask_lpips}{0.146}{0.001}{3}
\resultdef{excavator_C_bases-evtides-cgrad-bidir-drop10}{mask_psnr}{25.86}{0.10}{3}
\resultdef{excavator_C_bases-evtides-cgrad-bidir-drop10}{mask_ssim}{0.784}{0.001}{3}
\resultdef{excavator_C_bases-evtides-cgrad-bidir-drop10}{mid_lpips}{0.116}{0.002}{3}
\resultdef{excavator_C_bases-evtides-cgrad-bidir-drop10}{mid_mask_lpips}{0.170}{0.001}{3}
\resultdef{excavator_C_bases-evtides-cgrad-bidir-drop10}{mid_mask_psnr}{24.66}{0.22}{3}
\resultdef{excavator_C_bases-evtides-cgrad-bidir-drop10}{mid_mask_ssim}{0.762}{0.002}{3}
\resultdef{excavator_C_bases-evtides-cgrad-bidir-drop10}{mid_psnr}{29.66}{0.16}{3}
\resultdef{excavator_C_bases-evtides-cgrad-bidir-drop10}{mid_ssim}{0.902}{0.001}{3}
\resultdef{excavator_C_bases-evtides-cgrad-bidir-drop10}{n_dynamic}{35276}{3699}{3}
\resultdef{excavator_C_bases-evtides-cgrad-bidir-drop10}{n_static}{52388}{10382}{3}
\resultdef{excavator_C_bases-evtides-cgrad-bidir-drop10}{psnr}{30.75}{0.07}{3}
\resultdef{excavator_C_bases-evtides-cgrad-bidir-drop10}{ssim}{0.910}{0.001}{3}
\resultdef{excavator_C_bases-evtides-cgrad-bidir-drop10}{train_minutes}{42}{1}{3}
\resultdef{excavator_C_bases-evtides-cgrad-bidirk02-drop10}{iter_ms_p50}{96}{1}{3}
\resultdef{excavator_C_bases-evtides-cgrad-bidirk02-drop10}{iter_ms_p95}{112}{2}{3}
\resultdef{excavator_C_bases-evtides-cgrad-bidirk02-drop10}{lpips}{0.097}{0.002}{3}
\resultdef{excavator_C_bases-evtides-cgrad-bidirk02-drop10}{mask_lpips}{0.140}{0.001}{3}
\resultdef{excavator_C_bases-evtides-cgrad-bidirk02-drop10}{mask_psnr}{26.07}{0.23}{3}
\resultdef{excavator_C_bases-evtides-cgrad-bidirk02-drop10}{mask_ssim}{0.791}{0.004}{3}
\resultdef{excavator_C_bases-evtides-cgrad-bidirk02-drop10}{mid_lpips}{0.111}{0.003}{3}
\resultdef{excavator_C_bases-evtides-cgrad-bidirk02-drop10}{mid_mask_lpips}{0.164}{0.002}{3}
\resultdef{excavator_C_bases-evtides-cgrad-bidirk02-drop10}{mid_mask_psnr}{24.69}{0.15}{3}
\resultdef{excavator_C_bases-evtides-cgrad-bidirk02-drop10}{mid_mask_ssim}{0.769}{0.004}{3}
\resultdef{excavator_C_bases-evtides-cgrad-bidirk02-drop10}{mid_psnr}{29.70}{0.17}{3}
\resultdef{excavator_C_bases-evtides-cgrad-bidirk02-drop10}{mid_ssim}{0.905}{0.002}{3}
\resultdef{excavator_C_bases-evtides-cgrad-bidirk02-drop10}{n_dynamic}{33472}{3076}{3}
\resultdef{excavator_C_bases-evtides-cgrad-bidirk02-drop10}{n_static}{49518}{1797}{3}
\resultdef{excavator_C_bases-evtides-cgrad-bidirk02-drop10}{psnr}{30.97}{0.23}{3}
\resultdef{excavator_C_bases-evtides-cgrad-bidirk02-drop10}{ssim}{0.912}{0.002}{3}
\resultdef{excavator_C_bases-evtides-cgrad-bidirk02-drop10}{train_minutes}{43}{0}{3}
\resultdef{excavator_C_bases-evtides-cgrad-drop10}{iter_ms_p50}{92}{1}{3}
\resultdef{excavator_C_bases-evtides-cgrad-drop10}{iter_ms_p95}{107}{1}{3}
\resultdef{excavator_C_bases-evtides-cgrad-drop10}{lpips}{0.098}{0.004}{3}
\resultdef{excavator_C_bases-evtides-cgrad-drop10}{mask_lpips}{0.143}{0.004}{3}
\resultdef{excavator_C_bases-evtides-cgrad-drop10}{mask_psnr}{25.98}{0.18}{3}
\resultdef{excavator_C_bases-evtides-cgrad-drop10}{mask_ssim}{0.789}{0.005}{3}
\resultdef{excavator_C_bases-evtides-cgrad-drop10}{mid_lpips}{0.112}{0.005}{3}
\resultdef{excavator_C_bases-evtides-cgrad-drop10}{mid_mask_lpips}{0.166}{0.003}{3}
\resultdef{excavator_C_bases-evtides-cgrad-drop10}{mid_mask_psnr}{24.65}{0.15}{3}
\resultdef{excavator_C_bases-evtides-cgrad-drop10}{mid_mask_ssim}{0.766}{0.004}{3}
\resultdef{excavator_C_bases-evtides-cgrad-drop10}{mid_psnr}{29.73}{0.15}{3}
\resultdef{excavator_C_bases-evtides-cgrad-drop10}{mid_ssim}{0.904}{0.002}{3}
\resultdef{excavator_C_bases-evtides-cgrad-drop10}{n_dynamic}{32129}{4064}{3}
\resultdef{excavator_C_bases-evtides-cgrad-drop10}{n_static}{51579}{6315}{3}
\resultdef{excavator_C_bases-evtides-cgrad-drop10}{psnr}{30.90}{0.16}{3}
\resultdef{excavator_C_bases-evtides-cgrad-drop10}{ssim}{0.911}{0.002}{3}
\resultdef{excavator_C_bases-evtides-cgrad-drop10}{train_minutes}{41}{0}{3}
\resultdef{excavator_C_bases-evtides-drop10}{iter_ms_p50}{86}{0}{3}
\resultdef{excavator_C_bases-evtides-drop10}{iter_ms_p95}{99}{1}{3}
\resultdef{excavator_C_bases-evtides-drop10}{lpips}{0.104}{0.003}{3}
\resultdef{excavator_C_bases-evtides-drop10}{mask_lpips}{0.152}{0.003}{3}
\resultdef{excavator_C_bases-evtides-drop10}{mask_psnr}{25.71}{0.15}{3}
\resultdef{excavator_C_bases-evtides-drop10}{mask_ssim}{0.783}{0.003}{3}
\resultdef{excavator_C_bases-evtides-drop10}{mid_lpips}{0.118}{0.002}{3}
\resultdef{excavator_C_bases-evtides-drop10}{mid_mask_lpips}{0.175}{0.003}{3}
\resultdef{excavator_C_bases-evtides-drop10}{mid_mask_psnr}{24.46}{0.21}{3}
\resultdef{excavator_C_bases-evtides-drop10}{mid_mask_ssim}{0.761}{0.004}{3}
\resultdef{excavator_C_bases-evtides-drop10}{mid_psnr}{29.46}{0.14}{3}
\resultdef{excavator_C_bases-evtides-drop10}{mid_ssim}{0.900}{0.001}{3}
\resultdef{excavator_C_bases-evtides-drop10}{n_dynamic}{34207}{4464}{3}
\resultdef{excavator_C_bases-evtides-drop10}{n_static}{54528}{6812}{3}
\resultdef{excavator_C_bases-evtides-drop10}{psnr}{30.54}{0.16}{3}
\resultdef{excavator_C_bases-evtides-drop10}{ssim}{0.907}{0.002}{3}
\resultdef{excavator_C_bases-evtides-drop10}{train_minutes}{38}{0}{3}
\resultdef{fastergs/fgs_C_rgb_sw}{iter_ms_p50}{34}{}{1}
\resultdef{fastergs/fgs_C_rgb_sw}{iter_ms_p95}{71}{}{1}
\resultdef{fastergs/fgs_C_rgb_sw}{lpips}{0.094}{}{1}
\resultdef{fastergs/fgs_C_rgb_sw}{mask_lpips}{0.203}{}{1}
\resultdef{fastergs/fgs_C_rgb_sw}{mask_psnr}{20.92}{}{1}
\resultdef{fastergs/fgs_C_rgb_sw}{mask_ssim}{0.670}{}{1}
\resultdef{fastergs/fgs_C_rgb_sw}{mid_lpips}{0.115}{}{1}
\resultdef{fastergs/fgs_C_rgb_sw}{mid_mask_lpips}{0.246}{}{1}
\resultdef{fastergs/fgs_C_rgb_sw}{mid_mask_psnr}{19.50}{}{1}
\resultdef{fastergs/fgs_C_rgb_sw}{mid_mask_ssim}{0.651}{}{1}
\resultdef{fastergs/fgs_C_rgb_sw}{mid_psnr}{25.86}{}{1}
\resultdef{fastergs/fgs_C_rgb_sw}{mid_ssim}{0.872}{}{1}
\resultdef{fastergs/fgs_C_rgb_sw}{n_dynamic}{36017}{}{1}
\resultdef{fastergs/fgs_C_rgb_sw}{n_static}{105605}{}{1}
\resultdef{fastergs/fgs_C_rgb_sw}{psnr}{27.47}{}{1}
\resultdef{fastergs/fgs_C_rgb_sw}{ssim}{0.880}{}{1}
\resultdef{fastergs/fgs_C_rgb_sw}{train_minutes}{19}{}{1}
\resultdef{final1/bird_C_final1_S}{iter_ms_p50}{220}{}{1}
\resultdef{final1/bird_C_final1_S}{iter_ms_p95}{266}{}{1}
\resultdef{final1/bird_C_final1_S}{lpips}{0.058}{}{1}
\resultdef{final1/bird_C_final1_S}{mask_lpips}{0.122}{}{1}
\resultdef{final1/bird_C_final1_S}{mask_psnr}{25.86}{}{1}
\resultdef{final1/bird_C_final1_S}{mask_ssim}{0.737}{}{1}
\resultdef{final1/bird_C_final1_S}{mid_lpips}{0.067}{}{1}
\resultdef{final1/bird_C_final1_S}{mid_mask_lpips}{0.146}{}{1}
\resultdef{final1/bird_C_final1_S}{mid_mask_psnr}{24.53}{}{1}
\resultdef{final1/bird_C_final1_S}{mid_mask_ssim}{0.715}{}{1}
\resultdef{final1/bird_C_final1_S}{mid_psnr}{31.60}{}{1}
\resultdef{final1/bird_C_final1_S}{mid_ssim}{0.893}{}{1}
\resultdef{final1/bird_C_final1_S}{n_dynamic}{41615}{}{1}
\resultdef{final1/bird_C_final1_S}{n_static}{63522}{}{1}
\resultdef{final1/bird_C_final1_S}{psnr}{32.67}{}{1}
\resultdef{final1/bird_C_final1_S}{sensor_c_neg}{0.104}{}{1}
\resultdef{final1/bird_C_final1_S}{sensor_c_pos}{0.102}{}{1}
\resultdef{final1/bird_C_final1_S}{sensor_warp_max_dev}{0.253}{}{1}
\resultdef{final1/bird_C_final1_S}{ssim}{0.897}{}{1}
\resultdef{final1/bird_C_final1_S}{train_minutes}{97}{}{1}
\resultdef{final1/bird_C_final1_SEB}{iter_ms_p50}{196}{}{1}
\resultdef{final1/bird_C_final1_SEB}{iter_ms_p95}{232}{}{1}
\resultdef{final1/bird_C_final1_SEB}{lpips}{0.057}{}{1}
\resultdef{final1/bird_C_final1_SEB}{mask_lpips}{0.120}{}{1}
\resultdef{final1/bird_C_final1_SEB}{mask_psnr}{25.92}{}{1}
\resultdef{final1/bird_C_final1_SEB}{mask_ssim}{0.739}{}{1}
\resultdef{final1/bird_C_final1_SEB}{mid_lpips}{0.065}{}{1}
\resultdef{final1/bird_C_final1_SEB}{mid_mask_lpips}{0.147}{}{1}
\resultdef{final1/bird_C_final1_SEB}{mid_mask_psnr}{24.35}{}{1}
\resultdef{final1/bird_C_final1_SEB}{mid_mask_ssim}{0.710}{}{1}
\resultdef{final1/bird_C_final1_SEB}{mid_psnr}{31.50}{}{1}
\resultdef{final1/bird_C_final1_SEB}{mid_ssim}{0.893}{}{1}
\resultdef{final1/bird_C_final1_SEB}{n_dynamic}{46728}{}{1}
\resultdef{final1/bird_C_final1_SEB}{n_static}{40421}{}{1}
\resultdef{final1/bird_C_final1_SEB}{psnr}{32.67}{}{1}
\resultdef{final1/bird_C_final1_SEB}{sensor_c_neg}{0.107}{}{1}
\resultdef{final1/bird_C_final1_SEB}{sensor_c_pos}{0.104}{}{1}
\resultdef{final1/bird_C_final1_SEB}{sensor_warp_max_dev}{0.245}{}{1}
\resultdef{final1/bird_C_final1_SEB}{ssim}{0.898}{}{1}
\resultdef{final1/bird_C_final1_SEB}{train_minutes}{85}{}{1}
\resultdef{final1/bird_C_final1_SEBG}{iter_ms_p50}{191}{}{1}
\resultdef{final1/bird_C_final1_SEBG}{iter_ms_p95}{226}{}{1}
\resultdef{final1/bird_C_final1_SEBG}{lpips}{0.064}{}{1}
\resultdef{final1/bird_C_final1_SEBG}{mask_lpips}{0.140}{}{1}
\resultdef{final1/bird_C_final1_SEBG}{mask_psnr}{24.82}{}{1}
\resultdef{final1/bird_C_final1_SEBG}{mask_ssim}{0.731}{}{1}
\resultdef{final1/bird_C_final1_SEBG}{mid_lpips}{0.074}{}{1}
\resultdef{final1/bird_C_final1_SEBG}{mid_mask_lpips}{0.168}{}{1}
\resultdef{final1/bird_C_final1_SEBG}{mid_mask_psnr}{23.42}{}{1}
\resultdef{final1/bird_C_final1_SEBG}{mid_mask_ssim}{0.710}{}{1}
\resultdef{final1/bird_C_final1_SEBG}{mid_psnr}{30.67}{}{1}
\resultdef{final1/bird_C_final1_SEBG}{mid_ssim}{0.893}{}{1}
\resultdef{final1/bird_C_final1_SEBG}{n_dynamic}{51298}{}{1}
\resultdef{final1/bird_C_final1_SEBG}{n_static}{49713}{}{1}
\resultdef{final1/bird_C_final1_SEBG}{psnr}{31.85}{}{1}
\resultdef{final1/bird_C_final1_SEBG}{sensor_c_neg}{0.107}{}{1}
\resultdef{final1/bird_C_final1_SEBG}{sensor_c_pos}{0.104}{}{1}
\resultdef{final1/bird_C_final1_SEBG}{sensor_warp_max_dev}{0.247}{}{1}
\resultdef{final1/bird_C_final1_SEBG}{ssim}{0.897}{}{1}
\resultdef{final1/bird_C_final1_SEBG}{train_minutes}{83}{}{1}
\resultdef{final1/bird_C_final1_ctrl}{iter_ms_p50}{120}{}{1}
\resultdef{final1/bird_C_final1_ctrl}{iter_ms_p95}{174}{}{1}
\resultdef{final1/bird_C_final1_ctrl}{lpips}{0.062}{}{1}
\resultdef{final1/bird_C_final1_ctrl}{mask_lpips}{0.133}{}{1}
\resultdef{final1/bird_C_final1_ctrl}{mask_psnr}{25.93}{}{1}
\resultdef{final1/bird_C_final1_ctrl}{mask_ssim}{0.753}{}{1}
\resultdef{final1/bird_C_final1_ctrl}{mid_lpips}{0.070}{}{1}
\resultdef{final1/bird_C_final1_ctrl}{mid_mask_lpips}{0.158}{}{1}
\resultdef{final1/bird_C_final1_ctrl}{mid_mask_psnr}{24.53}{}{1}
\resultdef{final1/bird_C_final1_ctrl}{mid_mask_ssim}{0.733}{}{1}
\resultdef{final1/bird_C_final1_ctrl}{mid_psnr}{31.28}{}{1}
\resultdef{final1/bird_C_final1_ctrl}{mid_ssim}{0.893}{}{1}
\resultdef{final1/bird_C_final1_ctrl}{n_dynamic}{65096}{}{1}
\resultdef{final1/bird_C_final1_ctrl}{n_static}{59183}{}{1}
\resultdef{final1/bird_C_final1_ctrl}{psnr}{32.35}{}{1}
\resultdef{final1/bird_C_final1_ctrl}{ssim}{0.897}{}{1}
\resultdef{final1/bird_C_final1_ctrl}{train_minutes}{57}{}{1}
\resultdef{final1/bird_D_final1_S}{iter_ms_p50}{224}{}{1}
\resultdef{final1/bird_D_final1_S}{iter_ms_p95}{273}{}{1}
\resultdef{final1/bird_D_final1_S}{lpips}{0.094}{}{1}
\resultdef{final1/bird_D_final1_S}{mask_lpips}{0.195}{}{1}
\resultdef{final1/bird_D_final1_S}{mask_psnr}{23.28}{}{1}
\resultdef{final1/bird_D_final1_S}{mask_ssim}{0.678}{}{1}
\resultdef{final1/bird_D_final1_S}{mid_lpips}{0.113}{}{1}
\resultdef{final1/bird_D_final1_S}{mid_mask_lpips}{0.221}{}{1}
\resultdef{final1/bird_D_final1_S}{mid_mask_psnr}{23.53}{}{1}
\resultdef{final1/bird_D_final1_S}{mid_mask_ssim}{0.687}{}{1}
\resultdef{final1/bird_D_final1_S}{mid_psnr}{29.23}{}{1}
\resultdef{final1/bird_D_final1_S}{mid_ssim}{0.866}{}{1}
\resultdef{final1/bird_D_final1_S}{n_dynamic}{55688}{}{1}
\resultdef{final1/bird_D_final1_S}{n_static}{118581}{}{1}
\resultdef{final1/bird_D_final1_S}{psnr}{29.77}{}{1}
\resultdef{final1/bird_D_final1_S}{sensor_c_neg}{0.097}{}{1}
\resultdef{final1/bird_D_final1_S}{sensor_c_pos}{0.096}{}{1}
\resultdef{final1/bird_D_final1_S}{sensor_warp_max_dev}{0.299}{}{1}
\resultdef{final1/bird_D_final1_S}{ssim}{0.873}{}{1}
\resultdef{final1/bird_D_final1_S}{train_minutes}{99}{}{1}
\resultdef{final1/bird_D_final1_SEB}{iter_ms_p50}{247}{}{1}
\resultdef{final1/bird_D_final1_SEB}{iter_ms_p95}{292}{}{1}
\resultdef{final1/bird_D_final1_SEB}{lpips}{0.092}{}{1}
\resultdef{final1/bird_D_final1_SEB}{mask_lpips}{0.195}{}{1}
\resultdef{final1/bird_D_final1_SEB}{mask_psnr}{22.97}{}{1}
\resultdef{final1/bird_D_final1_SEB}{mask_ssim}{0.680}{}{1}
\resultdef{final1/bird_D_final1_SEB}{mid_lpips}{0.111}{}{1}
\resultdef{final1/bird_D_final1_SEB}{mid_mask_lpips}{0.231}{}{1}
\resultdef{final1/bird_D_final1_SEB}{mid_mask_psnr}{22.95}{}{1}
\resultdef{final1/bird_D_final1_SEB}{mid_mask_ssim}{0.684}{}{1}
\resultdef{final1/bird_D_final1_SEB}{mid_psnr}{29.08}{}{1}
\resultdef{final1/bird_D_final1_SEB}{mid_ssim}{0.870}{}{1}
\resultdef{final1/bird_D_final1_SEB}{n_dynamic}{72381}{}{1}
\resultdef{final1/bird_D_final1_SEB}{n_static}{58156}{}{1}
\resultdef{final1/bird_D_final1_SEB}{psnr}{29.74}{}{1}
\resultdef{final1/bird_D_final1_SEB}{sensor_c_neg}{0.101}{}{1}
\resultdef{final1/bird_D_final1_SEB}{sensor_c_pos}{0.100}{}{1}
\resultdef{final1/bird_D_final1_SEB}{sensor_warp_max_dev}{0.284}{}{1}
\resultdef{final1/bird_D_final1_SEB}{ssim}{0.877}{}{1}
\resultdef{final1/bird_D_final1_SEB}{train_minutes}{108}{}{1}
\resultdef{final1/bird_D_final1_SEBG}{iter_ms_p50}{242}{}{1}
\resultdef{final1/bird_D_final1_SEBG}{iter_ms_p95}{286}{}{1}
\resultdef{final1/bird_D_final1_SEBG}{lpips}{0.103}{}{1}
\resultdef{final1/bird_D_final1_SEBG}{mask_lpips}{0.214}{}{1}
\resultdef{final1/bird_D_final1_SEBG}{mask_psnr}{21.97}{}{1}
\resultdef{final1/bird_D_final1_SEBG}{mask_ssim}{0.669}{}{1}
\resultdef{final1/bird_D_final1_SEBG}{mid_lpips}{0.127}{}{1}
\resultdef{final1/bird_D_final1_SEBG}{mid_mask_lpips}{0.248}{}{1}
\resultdef{final1/bird_D_final1_SEBG}{mid_mask_psnr}{21.63}{}{1}
\resultdef{final1/bird_D_final1_SEBG}{mid_mask_ssim}{0.673}{}{1}
\resultdef{final1/bird_D_final1_SEBG}{mid_psnr}{27.31}{}{1}
\resultdef{final1/bird_D_final1_SEBG}{mid_ssim}{0.863}{}{1}
\resultdef{final1/bird_D_final1_SEBG}{n_dynamic}{52815}{}{1}
\resultdef{final1/bird_D_final1_SEBG}{n_static}{69986}{}{1}
\resultdef{final1/bird_D_final1_SEBG}{psnr}{28.53}{}{1}
\resultdef{final1/bird_D_final1_SEBG}{sensor_c_neg}{0.102}{}{1}
\resultdef{final1/bird_D_final1_SEBG}{sensor_c_pos}{0.100}{}{1}
\resultdef{final1/bird_D_final1_SEBG}{sensor_warp_max_dev}{0.285}{}{1}
\resultdef{final1/bird_D_final1_SEBG}{ssim}{0.872}{}{1}
\resultdef{final1/bird_D_final1_SEBG}{train_minutes}{106}{}{1}
\resultdef{final1/bird_D_final1_ctrl}{iter_ms_p50}{120}{}{1}
\resultdef{final1/bird_D_final1_ctrl}{iter_ms_p95}{171}{}{1}
\resultdef{final1/bird_D_final1_ctrl}{lpips}{0.095}{}{1}
\resultdef{final1/bird_D_final1_ctrl}{mask_lpips}{0.202}{}{1}
\resultdef{final1/bird_D_final1_ctrl}{mask_psnr}{23.17}{}{1}
\resultdef{final1/bird_D_final1_ctrl}{mask_ssim}{0.703}{}{1}
\resultdef{final1/bird_D_final1_ctrl}{mid_lpips}{0.110}{}{1}
\resultdef{final1/bird_D_final1_ctrl}{mid_mask_lpips}{0.229}{}{1}
\resultdef{final1/bird_D_final1_ctrl}{mid_mask_psnr}{22.66}{}{1}
\resultdef{final1/bird_D_final1_ctrl}{mid_mask_ssim}{0.713}{}{1}
\resultdef{final1/bird_D_final1_ctrl}{mid_psnr}{28.14}{}{1}
\resultdef{final1/bird_D_final1_ctrl}{mid_ssim}{0.871}{}{1}
\resultdef{final1/bird_D_final1_ctrl}{n_dynamic}{72173}{}{1}
\resultdef{final1/bird_D_final1_ctrl}{n_static}{106166}{}{1}
\resultdef{final1/bird_D_final1_ctrl}{psnr}{29.09}{}{1}
\resultdef{final1/bird_D_final1_ctrl}{ssim}{0.877}{}{1}
\resultdef{final1/bird_D_final1_ctrl}{train_minutes}{56}{}{1}
\resultdef{final1/excavator_C_final1_S}{iter_ms_p50}{292}{}{1}
\resultdef{final1/excavator_C_final1_S}{iter_ms_p95}{344}{}{1}
\resultdef{final1/excavator_C_final1_S}{lpips}{0.078}{}{1}
\resultdef{final1/excavator_C_final1_S}{mask_lpips}{0.107}{}{1}
\resultdef{final1/excavator_C_final1_S}{mask_psnr}{26.97}{}{1}
\resultdef{final1/excavator_C_final1_S}{mask_ssim}{0.809}{}{1}
\resultdef{final1/excavator_C_final1_S}{mid_lpips}{0.091}{}{1}
\resultdef{final1/excavator_C_final1_S}{mid_mask_lpips}{0.126}{}{1}
\resultdef{final1/excavator_C_final1_S}{mid_mask_psnr}{25.79}{}{1}
\resultdef{final1/excavator_C_final1_S}{mid_mask_ssim}{0.788}{}{1}
\resultdef{final1/excavator_C_final1_S}{mid_psnr}{30.71}{}{1}
\resultdef{final1/excavator_C_final1_S}{mid_ssim}{0.911}{}{1}
\resultdef{final1/excavator_C_final1_S}{n_dynamic}{31613}{}{1}
\resultdef{final1/excavator_C_final1_S}{n_static}{60994}{}{1}
\resultdef{final1/excavator_C_final1_S}{psnr}{31.89}{}{1}
\resultdef{final1/excavator_C_final1_S}{sensor_c_neg}{0.129}{}{1}
\resultdef{final1/excavator_C_final1_S}{sensor_c_pos}{0.125}{}{1}
\resultdef{final1/excavator_C_final1_S}{sensor_warp_max_dev}{0.251}{}{1}
\resultdef{final1/excavator_C_final1_S}{ssim}{0.919}{}{1}
\resultdef{final1/excavator_C_final1_S}{train_minutes}{127}{}{1}
\resultdef{final1/excavator_C_final1_SEB}{iter_ms_p50}{332}{}{1}
\resultdef{final1/excavator_C_final1_SEB}{iter_ms_p95}{379}{}{1}
\resultdef{final1/excavator_C_final1_SEB}{lpips}{0.074}{}{1}
\resultdef{final1/excavator_C_final1_SEB}{mask_lpips}{0.104}{}{1}
\resultdef{final1/excavator_C_final1_SEB}{mask_psnr}{26.87}{}{1}
\resultdef{final1/excavator_C_final1_SEB}{mask_ssim}{0.809}{}{1}
\resultdef{final1/excavator_C_final1_SEB}{mid_lpips}{0.085}{}{1}
\resultdef{final1/excavator_C_final1_SEB}{mid_mask_lpips}{0.122}{}{1}
\resultdef{final1/excavator_C_final1_SEB}{mid_mask_psnr}{25.81}{}{1}
\resultdef{final1/excavator_C_final1_SEB}{mid_mask_ssim}{0.787}{}{1}
\resultdef{final1/excavator_C_final1_SEB}{mid_psnr}{31.09}{}{1}
\resultdef{final1/excavator_C_final1_SEB}{mid_ssim}{0.911}{}{1}
\resultdef{final1/excavator_C_final1_SEB}{n_dynamic}{35186}{}{1}
\resultdef{final1/excavator_C_final1_SEB}{n_static}{42949}{}{1}
\resultdef{final1/excavator_C_final1_SEB}{psnr}{32.02}{}{1}
\resultdef{final1/excavator_C_final1_SEB}{sensor_c_neg}{0.133}{}{1}
\resultdef{final1/excavator_C_final1_SEB}{sensor_c_pos}{0.129}{}{1}
\resultdef{final1/excavator_C_final1_SEB}{sensor_warp_max_dev}{0.250}{}{1}
\resultdef{final1/excavator_C_final1_SEB}{ssim}{0.918}{}{1}
\resultdef{final1/excavator_C_final1_SEB}{train_minutes}{143}{}{1}
\resultdef{final1/excavator_C_final1_SEBG}{iter_ms_p50}{332}{}{1}
\resultdef{final1/excavator_C_final1_SEBG}{iter_ms_p95}{380}{}{1}
\resultdef{final1/excavator_C_final1_SEBG}{lpips}{0.069}{}{1}
\resultdef{final1/excavator_C_final1_SEBG}{mask_lpips}{0.095}{}{1}
\resultdef{final1/excavator_C_final1_SEBG}{mask_psnr}{26.93}{}{1}
\resultdef{final1/excavator_C_final1_SEBG}{mask_ssim}{0.819}{}{1}
\resultdef{final1/excavator_C_final1_SEBG}{mid_lpips}{0.079}{}{1}
\resultdef{final1/excavator_C_final1_SEBG}{mid_mask_lpips}{0.112}{}{1}
\resultdef{final1/excavator_C_final1_SEBG}{mid_mask_psnr}{25.73}{}{1}
\resultdef{final1/excavator_C_final1_SEBG}{mid_mask_ssim}{0.801}{}{1}
\resultdef{final1/excavator_C_final1_SEBG}{mid_psnr}{31.14}{}{1}
\resultdef{final1/excavator_C_final1_SEBG}{mid_ssim}{0.920}{}{1}
\resultdef{final1/excavator_C_final1_SEBG}{n_dynamic}{25616}{}{1}
\resultdef{final1/excavator_C_final1_SEBG}{n_static}{50112}{}{1}
\resultdef{final1/excavator_C_final1_SEBG}{psnr}{32.18}{}{1}
\resultdef{final1/excavator_C_final1_SEBG}{sensor_c_neg}{0.133}{}{1}
\resultdef{final1/excavator_C_final1_SEBG}{sensor_c_pos}{0.129}{}{1}
\resultdef{final1/excavator_C_final1_SEBG}{sensor_warp_max_dev}{0.252}{}{1}
\resultdef{final1/excavator_C_final1_SEBG}{ssim}{0.926}{}{1}
\resultdef{final1/excavator_C_final1_SEBG}{train_minutes}{143}{}{1}
\resultdef{final1/excavator_C_final1_ctrl}{iter_ms_p50}{131}{}{1}
\resultdef{final1/excavator_C_final1_ctrl}{iter_ms_p95}{176}{}{1}
\resultdef{final1/excavator_C_final1_ctrl}{lpips}{0.090}{}{1}
\resultdef{final1/excavator_C_final1_ctrl}{mask_lpips}{0.128}{}{1}
\resultdef{final1/excavator_C_final1_ctrl}{mask_psnr}{26.75}{}{1}
\resultdef{final1/excavator_C_final1_ctrl}{mask_ssim}{0.803}{}{1}
\resultdef{final1/excavator_C_final1_ctrl}{mid_lpips}{0.102}{}{1}
\resultdef{final1/excavator_C_final1_ctrl}{mid_mask_lpips}{0.148}{}{1}
\resultdef{final1/excavator_C_final1_ctrl}{mid_mask_psnr}{25.53}{}{1}
\resultdef{final1/excavator_C_final1_ctrl}{mid_mask_ssim}{0.781}{}{1}
\resultdef{final1/excavator_C_final1_ctrl}{mid_psnr}{30.57}{}{1}
\resultdef{final1/excavator_C_final1_ctrl}{mid_ssim}{0.908}{}{1}
\resultdef{final1/excavator_C_final1_ctrl}{n_dynamic}{32226}{}{1}
\resultdef{final1/excavator_C_final1_ctrl}{n_static}{49033}{}{1}
\resultdef{final1/excavator_C_final1_ctrl}{psnr}{31.62}{}{1}
\resultdef{final1/excavator_C_final1_ctrl}{ssim}{0.915}{}{1}
\resultdef{final1/excavator_C_final1_ctrl}{train_minutes}{60}{}{1}
\resultdef{final1/excavator_D_final1_S}{iter_ms_p50}{280}{}{1}
\resultdef{final1/excavator_D_final1_S}{iter_ms_p95}{325}{}{1}
\resultdef{final1/excavator_D_final1_S}{lpips}{0.102}{}{1}
\resultdef{final1/excavator_D_final1_S}{mask_lpips}{0.147}{}{1}
\resultdef{final1/excavator_D_final1_S}{mask_psnr}{24.30}{}{1}
\resultdef{final1/excavator_D_final1_S}{mask_ssim}{0.762}{}{1}
\resultdef{final1/excavator_D_final1_S}{mid_lpips}{0.127}{}{1}
\resultdef{final1/excavator_D_final1_S}{mid_mask_lpips}{0.179}{}{1}
\resultdef{final1/excavator_D_final1_S}{mid_mask_psnr}{22.98}{}{1}
\resultdef{final1/excavator_D_final1_S}{mid_mask_ssim}{0.739}{}{1}
\resultdef{final1/excavator_D_final1_S}{mid_psnr}{28.19}{}{1}
\resultdef{final1/excavator_D_final1_S}{mid_ssim}{0.890}{}{1}
\resultdef{final1/excavator_D_final1_S}{n_dynamic}{24950}{}{1}
\resultdef{final1/excavator_D_final1_S}{n_static}{69847}{}{1}
\resultdef{final1/excavator_D_final1_S}{psnr}{29.50}{}{1}
\resultdef{final1/excavator_D_final1_S}{sensor_c_neg}{0.120}{}{1}
\resultdef{final1/excavator_D_final1_S}{sensor_c_pos}{0.117}{}{1}
\resultdef{final1/excavator_D_final1_S}{sensor_warp_max_dev}{0.278}{}{1}
\resultdef{final1/excavator_D_final1_S}{ssim}{0.901}{}{1}
\resultdef{final1/excavator_D_final1_S}{train_minutes}{121}{}{1}
\resultdef{final1/excavator_D_final1_SEB}{iter_ms_p50}{326}{}{1}
\resultdef{final1/excavator_D_final1_SEB}{iter_ms_p95}{378}{}{1}
\resultdef{final1/excavator_D_final1_SEB}{lpips}{0.102}{}{1}
\resultdef{final1/excavator_D_final1_SEB}{mask_lpips}{0.147}{}{1}
\resultdef{final1/excavator_D_final1_SEB}{mask_psnr}{24.32}{}{1}
\resultdef{final1/excavator_D_final1_SEB}{mask_ssim}{0.759}{}{1}
\resultdef{final1/excavator_D_final1_SEB}{mid_lpips}{0.129}{}{1}
\resultdef{final1/excavator_D_final1_SEB}{mid_mask_lpips}{0.181}{}{1}
\resultdef{final1/excavator_D_final1_SEB}{mid_mask_psnr}{22.97}{}{1}
\resultdef{final1/excavator_D_final1_SEB}{mid_mask_ssim}{0.735}{}{1}
\resultdef{final1/excavator_D_final1_SEB}{mid_psnr}{28.08}{}{1}
\resultdef{final1/excavator_D_final1_SEB}{mid_ssim}{0.889}{}{1}
\resultdef{final1/excavator_D_final1_SEB}{n_dynamic}{25778}{}{1}
\resultdef{final1/excavator_D_final1_SEB}{n_static}{62221}{}{1}
\resultdef{final1/excavator_D_final1_SEB}{psnr}{29.49}{}{1}
\resultdef{final1/excavator_D_final1_SEB}{sensor_c_neg}{0.124}{}{1}
\resultdef{final1/excavator_D_final1_SEB}{sensor_c_pos}{0.121}{}{1}
\resultdef{final1/excavator_D_final1_SEB}{sensor_warp_max_dev}{0.277}{}{1}
\resultdef{final1/excavator_D_final1_SEB}{ssim}{0.900}{}{1}
\resultdef{final1/excavator_D_final1_SEB}{train_minutes}{141}{}{1}
\resultdef{final1/excavator_D_final1_SEBG}{iter_ms_p50}{328}{}{1}
\resultdef{final1/excavator_D_final1_SEBG}{iter_ms_p95}{380}{}{1}
\resultdef{final1/excavator_D_final1_SEBG}{lpips}{0.105}{}{1}
\resultdef{final1/excavator_D_final1_SEBG}{mask_lpips}{0.151}{}{1}
\resultdef{final1/excavator_D_final1_SEBG}{mask_psnr}{23.34}{}{1}
\resultdef{final1/excavator_D_final1_SEBG}{mask_ssim}{0.748}{}{1}
\resultdef{final1/excavator_D_final1_SEBG}{mid_lpips}{0.135}{}{1}
\resultdef{final1/excavator_D_final1_SEBG}{mid_mask_lpips}{0.189}{}{1}
\resultdef{final1/excavator_D_final1_SEBG}{mid_mask_psnr}{22.15}{}{1}
\resultdef{final1/excavator_D_final1_SEBG}{mid_mask_ssim}{0.725}{}{1}
\resultdef{final1/excavator_D_final1_SEBG}{mid_psnr}{27.44}{}{1}
\resultdef{final1/excavator_D_final1_SEBG}{mid_ssim}{0.886}{}{1}
\resultdef{final1/excavator_D_final1_SEBG}{n_dynamic}{17710}{}{1}
\resultdef{final1/excavator_D_final1_SEBG}{n_static}{61351}{}{1}
\resultdef{final1/excavator_D_final1_SEBG}{psnr}{28.69}{}{1}
\resultdef{final1/excavator_D_final1_SEBG}{sensor_c_neg}{0.125}{}{1}
\resultdef{final1/excavator_D_final1_SEBG}{sensor_c_pos}{0.121}{}{1}
\resultdef{final1/excavator_D_final1_SEBG}{sensor_warp_max_dev}{0.276}{}{1}
\resultdef{final1/excavator_D_final1_SEBG}{ssim}{0.898}{}{1}
\resultdef{final1/excavator_D_final1_SEBG}{train_minutes}{142}{}{1}
\resultdef{final1/excavator_D_final1_ctrl}{iter_ms_p50}{77}{}{1}
\resultdef{final1/excavator_D_final1_ctrl}{iter_ms_p95}{109}{}{1}
\resultdef{final1/excavator_D_final1_ctrl}{lpips}{0.117}{}{1}
\resultdef{final1/excavator_D_final1_ctrl}{mask_lpips}{0.171}{}{1}
\resultdef{final1/excavator_D_final1_ctrl}{mask_psnr}{23.93}{}{1}
\resultdef{final1/excavator_D_final1_ctrl}{mask_ssim}{0.755}{}{1}
\resultdef{final1/excavator_D_final1_ctrl}{mid_lpips}{0.139}{}{1}
\resultdef{final1/excavator_D_final1_ctrl}{mid_mask_lpips}{0.203}{}{1}
\resultdef{final1/excavator_D_final1_ctrl}{mid_mask_psnr}{22.65}{}{1}
\resultdef{final1/excavator_D_final1_ctrl}{mid_mask_ssim}{0.731}{}{1}
\resultdef{final1/excavator_D_final1_ctrl}{mid_psnr}{27.53}{}{1}
\resultdef{final1/excavator_D_final1_ctrl}{mid_ssim}{0.886}{}{1}
\resultdef{final1/excavator_D_final1_ctrl}{n_dynamic}{26107}{}{1}
\resultdef{final1/excavator_D_final1_ctrl}{n_static}{72247}{}{1}
\resultdef{final1/excavator_D_final1_ctrl}{psnr}{28.78}{}{1}
\resultdef{final1/excavator_D_final1_ctrl}{ssim}{0.897}{}{1}
\resultdef{final1/excavator_D_final1_ctrl}{train_minutes}{36}{}{1}
\resultdef{final1/jeep_posefix_C_final1_S}{iter_ms_p50}{227}{}{1}
\resultdef{final1/jeep_posefix_C_final1_S}{iter_ms_p95}{269}{}{1}
\resultdef{final1/jeep_posefix_C_final1_S}{lpips}{0.048}{}{1}
\resultdef{final1/jeep_posefix_C_final1_S}{mask_lpips}{0.094}{}{1}
\resultdef{final1/jeep_posefix_C_final1_S}{mask_psnr}{26.00}{}{1}
\resultdef{final1/jeep_posefix_C_final1_S}{mask_ssim}{0.747}{}{1}
\resultdef{final1/jeep_posefix_C_final1_S}{mid_lpips}{0.052}{}{1}
\resultdef{final1/jeep_posefix_C_final1_S}{mid_mask_lpips}{0.103}{}{1}
\resultdef{final1/jeep_posefix_C_final1_S}{mid_mask_psnr}{25.51}{}{1}
\resultdef{final1/jeep_posefix_C_final1_S}{mid_mask_ssim}{0.730}{}{1}
\resultdef{final1/jeep_posefix_C_final1_S}{mid_psnr}{30.40}{}{1}
\resultdef{final1/jeep_posefix_C_final1_S}{mid_ssim}{0.879}{}{1}
\resultdef{final1/jeep_posefix_C_final1_S}{n_dynamic}{23507}{}{1}
\resultdef{final1/jeep_posefix_C_final1_S}{n_static}{75952}{}{1}
\resultdef{final1/jeep_posefix_C_final1_S}{psnr}{31.01}{}{1}
\resultdef{final1/jeep_posefix_C_final1_S}{sensor_c_neg}{0.109}{}{1}
\resultdef{final1/jeep_posefix_C_final1_S}{sensor_c_pos}{0.107}{}{1}
\resultdef{final1/jeep_posefix_C_final1_S}{sensor_warp_max_dev}{0.258}{}{1}
\resultdef{final1/jeep_posefix_C_final1_S}{ssim}{0.884}{}{1}
\resultdef{final1/jeep_posefix_C_final1_S}{train_minutes}{100}{}{1}
\resultdef{final1/jeep_posefix_C_final1_SEB}{iter_ms_p50}{252}{}{1}
\resultdef{final1/jeep_posefix_C_final1_SEB}{iter_ms_p95}{295}{}{1}
\resultdef{final1/jeep_posefix_C_final1_SEB}{lpips}{0.049}{}{1}
\resultdef{final1/jeep_posefix_C_final1_SEB}{mask_lpips}{0.099}{}{1}
\resultdef{final1/jeep_posefix_C_final1_SEB}{mask_psnr}{25.84}{}{1}
\resultdef{final1/jeep_posefix_C_final1_SEB}{mask_ssim}{0.743}{}{1}
\resultdef{final1/jeep_posefix_C_final1_SEB}{mid_lpips}{0.053}{}{1}
\resultdef{final1/jeep_posefix_C_final1_SEB}{mid_mask_lpips}{0.107}{}{1}
\resultdef{final1/jeep_posefix_C_final1_SEB}{mid_mask_psnr}{25.32}{}{1}
\resultdef{final1/jeep_posefix_C_final1_SEB}{mid_mask_ssim}{0.724}{}{1}
\resultdef{final1/jeep_posefix_C_final1_SEB}{mid_psnr}{30.30}{}{1}
\resultdef{final1/jeep_posefix_C_final1_SEB}{mid_ssim}{0.878}{}{1}
\resultdef{final1/jeep_posefix_C_final1_SEB}{n_dynamic}{29440}{}{1}
\resultdef{final1/jeep_posefix_C_final1_SEB}{n_static}{56537}{}{1}
\resultdef{final1/jeep_posefix_C_final1_SEB}{psnr}{30.93}{}{1}
\resultdef{final1/jeep_posefix_C_final1_SEB}{sensor_c_neg}{0.110}{}{1}
\resultdef{final1/jeep_posefix_C_final1_SEB}{sensor_c_pos}{0.109}{}{1}
\resultdef{final1/jeep_posefix_C_final1_SEB}{sensor_warp_max_dev}{0.252}{}{1}
\resultdef{final1/jeep_posefix_C_final1_SEB}{ssim}{0.884}{}{1}
\resultdef{final1/jeep_posefix_C_final1_SEB}{train_minutes}{111}{}{1}
\resultdef{final1/jeep_posefix_C_final1_SEBG}{iter_ms_p50}{257}{}{1}
\resultdef{final1/jeep_posefix_C_final1_SEBG}{iter_ms_p95}{301}{}{1}
\resultdef{final1/jeep_posefix_C_final1_SEBG}{lpips}{0.049}{}{1}
\resultdef{final1/jeep_posefix_C_final1_SEBG}{mask_lpips}{0.096}{}{1}
\resultdef{final1/jeep_posefix_C_final1_SEBG}{mask_psnr}{26.17}{}{1}
\resultdef{final1/jeep_posefix_C_final1_SEBG}{mask_ssim}{0.756}{}{1}
\resultdef{final1/jeep_posefix_C_final1_SEBG}{mid_lpips}{0.052}{}{1}
\resultdef{final1/jeep_posefix_C_final1_SEBG}{mid_mask_lpips}{0.105}{}{1}
\resultdef{final1/jeep_posefix_C_final1_SEBG}{mid_mask_psnr}{25.68}{}{1}
\resultdef{final1/jeep_posefix_C_final1_SEBG}{mid_mask_ssim}{0.738}{}{1}
\resultdef{final1/jeep_posefix_C_final1_SEBG}{mid_psnr}{30.52}{}{1}
\resultdef{final1/jeep_posefix_C_final1_SEBG}{mid_ssim}{0.881}{}{1}
\resultdef{final1/jeep_posefix_C_final1_SEBG}{n_dynamic}{27997}{}{1}
\resultdef{final1/jeep_posefix_C_final1_SEBG}{n_static}{59823}{}{1}
\resultdef{final1/jeep_posefix_C_final1_SEBG}{psnr}{31.07}{}{1}
\resultdef{final1/jeep_posefix_C_final1_SEBG}{sensor_c_neg}{0.111}{}{1}
\resultdef{final1/jeep_posefix_C_final1_SEBG}{sensor_c_pos}{0.110}{}{1}
\resultdef{final1/jeep_posefix_C_final1_SEBG}{sensor_warp_max_dev}{0.253}{}{1}
\resultdef{final1/jeep_posefix_C_final1_SEBG}{ssim}{0.886}{}{1}
\resultdef{final1/jeep_posefix_C_final1_SEBG}{train_minutes}{113}{}{1}
\resultdef{final1/jeep_posefix_C_final1_ctrl}{iter_ms_p50}{111}{}{1}
\resultdef{final1/jeep_posefix_C_final1_ctrl}{iter_ms_p95}{156}{}{1}
\resultdef{final1/jeep_posefix_C_final1_ctrl}{lpips}{0.056}{}{1}
\resultdef{final1/jeep_posefix_C_final1_ctrl}{mask_lpips}{0.131}{}{1}
\resultdef{final1/jeep_posefix_C_final1_ctrl}{mask_psnr}{25.48}{}{1}
\resultdef{final1/jeep_posefix_C_final1_ctrl}{mask_ssim}{0.732}{}{1}
\resultdef{final1/jeep_posefix_C_final1_ctrl}{mid_lpips}{0.061}{}{1}
\resultdef{final1/jeep_posefix_C_final1_ctrl}{mid_mask_lpips}{0.141}{}{1}
\resultdef{final1/jeep_posefix_C_final1_ctrl}{mid_mask_psnr}{24.84}{}{1}
\resultdef{final1/jeep_posefix_C_final1_ctrl}{mid_mask_ssim}{0.711}{}{1}
\resultdef{final1/jeep_posefix_C_final1_ctrl}{mid_psnr}{30.05}{}{1}
\resultdef{final1/jeep_posefix_C_final1_ctrl}{mid_ssim}{0.876}{}{1}
\resultdef{final1/jeep_posefix_C_final1_ctrl}{n_dynamic}{22092}{}{1}
\resultdef{final1/jeep_posefix_C_final1_ctrl}{n_static}{69331}{}{1}
\resultdef{final1/jeep_posefix_C_final1_ctrl}{psnr}{30.67}{}{1}
\resultdef{final1/jeep_posefix_C_final1_ctrl}{ssim}{0.882}{}{1}
\resultdef{final1/jeep_posefix_C_final1_ctrl}{train_minutes}{52}{}{1}
\resultdef{final1/sunflower_C_final1_S}{iter_ms_p50}{245}{}{1}
\resultdef{final1/sunflower_C_final1_S}{iter_ms_p95}{288}{}{1}
\resultdef{final1/sunflower_C_final1_S}{lpips}{0.047}{}{1}
\resultdef{final1/sunflower_C_final1_S}{mask_lpips}{0.075}{}{1}
\resultdef{final1/sunflower_C_final1_S}{mask_psnr}{24.68}{}{1}
\resultdef{final1/sunflower_C_final1_S}{mask_ssim}{0.786}{}{1}
\resultdef{final1/sunflower_C_final1_S}{mid_lpips}{0.055}{}{1}
\resultdef{final1/sunflower_C_final1_S}{mid_mask_lpips}{0.094}{}{1}
\resultdef{final1/sunflower_C_final1_S}{mid_mask_psnr}{23.20}{}{1}
\resultdef{final1/sunflower_C_final1_S}{mid_mask_ssim}{0.764}{}{1}
\resultdef{final1/sunflower_C_final1_S}{mid_psnr}{29.77}{}{1}
\resultdef{final1/sunflower_C_final1_S}{mid_ssim}{0.893}{}{1}
\resultdef{final1/sunflower_C_final1_S}{n_dynamic}{11486}{}{1}
\resultdef{final1/sunflower_C_final1_S}{n_static}{122451}{}{1}
\resultdef{final1/sunflower_C_final1_S}{psnr}{30.55}{}{1}
\resultdef{final1/sunflower_C_final1_S}{sensor_c_neg}{0.115}{}{1}
\resultdef{final1/sunflower_C_final1_S}{sensor_c_pos}{0.115}{}{1}
\resultdef{final1/sunflower_C_final1_S}{sensor_warp_max_dev}{0.239}{}{1}
\resultdef{final1/sunflower_C_final1_S}{ssim}{0.896}{}{1}
\resultdef{final1/sunflower_C_final1_S}{train_minutes}{107}{}{1}
\resultdef{final1/sunflower_C_final1_SEB}{iter_ms_p50}{274}{}{1}
\resultdef{final1/sunflower_C_final1_SEB}{iter_ms_p95}{315}{}{1}
\resultdef{final1/sunflower_C_final1_SEB}{lpips}{0.049}{}{1}
\resultdef{final1/sunflower_C_final1_SEB}{mask_lpips}{0.083}{}{1}
\resultdef{final1/sunflower_C_final1_SEB}{mask_psnr}{23.78}{}{1}
\resultdef{final1/sunflower_C_final1_SEB}{mask_ssim}{0.773}{}{1}
\resultdef{final1/sunflower_C_final1_SEB}{mid_lpips}{0.057}{}{1}
\resultdef{final1/sunflower_C_final1_SEB}{mid_mask_lpips}{0.104}{}{1}
\resultdef{final1/sunflower_C_final1_SEB}{mid_mask_psnr}{22.36}{}{1}
\resultdef{final1/sunflower_C_final1_SEB}{mid_mask_ssim}{0.751}{}{1}
\resultdef{final1/sunflower_C_final1_SEB}{mid_psnr}{29.41}{}{1}
\resultdef{final1/sunflower_C_final1_SEB}{mid_ssim}{0.893}{}{1}
\resultdef{final1/sunflower_C_final1_SEB}{n_dynamic}{11450}{}{1}
\resultdef{final1/sunflower_C_final1_SEB}{n_static}{98553}{}{1}
\resultdef{final1/sunflower_C_final1_SEB}{psnr}{30.22}{}{1}
\resultdef{final1/sunflower_C_final1_SEB}{sensor_c_neg}{0.117}{}{1}
\resultdef{final1/sunflower_C_final1_SEB}{sensor_c_pos}{0.117}{}{1}
\resultdef{final1/sunflower_C_final1_SEB}{sensor_warp_max_dev}{0.233}{}{1}
\resultdef{final1/sunflower_C_final1_SEB}{ssim}{0.896}{}{1}
\resultdef{final1/sunflower_C_final1_SEB}{train_minutes}{119}{}{1}
\resultdef{final1/sunflower_C_final1_SEBG}{iter_ms_p50}{223}{}{1}
\resultdef{final1/sunflower_C_final1_SEBG}{iter_ms_p95}{256}{}{1}
\resultdef{final1/sunflower_C_final1_SEBG}{lpips}{0.043}{}{1}
\resultdef{final1/sunflower_C_final1_SEBG}{mask_lpips}{0.064}{}{1}
\resultdef{final1/sunflower_C_final1_SEBG}{mask_psnr}{24.66}{}{1}
\resultdef{final1/sunflower_C_final1_SEBG}{mask_ssim}{0.784}{}{1}
\resultdef{final1/sunflower_C_final1_SEBG}{mid_lpips}{0.050}{}{1}
\resultdef{final1/sunflower_C_final1_SEBG}{mid_mask_lpips}{0.081}{}{1}
\resultdef{final1/sunflower_C_final1_SEBG}{mid_mask_psnr}{23.10}{}{1}
\resultdef{final1/sunflower_C_final1_SEBG}{mid_mask_ssim}{0.761}{}{1}
\resultdef{final1/sunflower_C_final1_SEBG}{mid_psnr}{29.81}{}{1}
\resultdef{final1/sunflower_C_final1_SEBG}{mid_ssim}{0.894}{}{1}
\resultdef{final1/sunflower_C_final1_SEBG}{n_dynamic}{10378}{}{1}
\resultdef{final1/sunflower_C_final1_SEBG}{n_static}{102308}{}{1}
\resultdef{final1/sunflower_C_final1_SEBG}{psnr}{30.62}{}{1}
\resultdef{final1/sunflower_C_final1_SEBG}{sensor_c_neg}{0.117}{}{1}
\resultdef{final1/sunflower_C_final1_SEBG}{sensor_c_pos}{0.117}{}{1}
\resultdef{final1/sunflower_C_final1_SEBG}{sensor_warp_max_dev}{0.234}{}{1}
\resultdef{final1/sunflower_C_final1_SEBG}{ssim}{0.897}{}{1}
\resultdef{final1/sunflower_C_final1_SEBG}{train_minutes}{97}{}{1}
\resultdef{final1/sunflower_C_final1_ctrl}{iter_ms_p50}{72}{}{1}
\resultdef{final1/sunflower_C_final1_ctrl}{iter_ms_p95}{104}{}{1}
\resultdef{final1/sunflower_C_final1_ctrl}{lpips}{0.052}{}{1}
\resultdef{final1/sunflower_C_final1_ctrl}{mask_lpips}{0.078}{}{1}
\resultdef{final1/sunflower_C_final1_ctrl}{mask_psnr}{24.20}{}{1}
\resultdef{final1/sunflower_C_final1_ctrl}{mask_ssim}{0.783}{}{1}
\resultdef{final1/sunflower_C_final1_ctrl}{mid_lpips}{0.061}{}{1}
\resultdef{final1/sunflower_C_final1_ctrl}{mid_mask_lpips}{0.100}{}{1}
\resultdef{final1/sunflower_C_final1_ctrl}{mid_mask_psnr}{22.57}{}{1}
\resultdef{final1/sunflower_C_final1_ctrl}{mid_mask_ssim}{0.758}{}{1}
\resultdef{final1/sunflower_C_final1_ctrl}{mid_psnr}{29.23}{}{1}
\resultdef{final1/sunflower_C_final1_ctrl}{mid_ssim}{0.891}{}{1}
\resultdef{final1/sunflower_C_final1_ctrl}{n_dynamic}{12777}{}{1}
\resultdef{final1/sunflower_C_final1_ctrl}{n_static}{122657}{}{1}
\resultdef{final1/sunflower_C_final1_ctrl}{psnr}{30.15}{}{1}
\resultdef{final1/sunflower_C_final1_ctrl}{ssim}{0.895}{}{1}
\resultdef{final1/sunflower_C_final1_ctrl}{train_minutes}{34}{}{1}
\resultdef{finalstack/bird_C_finalstack_F1}{iter_ms_p50}{186}{0}{2}
\resultdef{finalstack/bird_C_finalstack_F1}{iter_ms_p95}{225}{1}{2}
\resultdef{finalstack/bird_C_finalstack_F1}{lpips}{0.050}{0.000}{2}
\resultdef{finalstack/bird_C_finalstack_F1}{mask_lpips}{0.114}{0.000}{2}
\resultdef{finalstack/bird_C_finalstack_F1}{mask_psnr}{26.16}{0.04}{2}
\resultdef{finalstack/bird_C_finalstack_F1}{mask_ssim}{0.743}{0.002}{2}
\resultdef{finalstack/bird_C_finalstack_F1}{mid_lpips}{0.058}{0.000}{2}
\resultdef{finalstack/bird_C_finalstack_F1}{mid_mask_lpips}{0.141}{0.001}{2}
\resultdef{finalstack/bird_C_finalstack_F1}{mid_mask_psnr}{24.82}{0.03}{2}
\resultdef{finalstack/bird_C_finalstack_F1}{mid_mask_ssim}{0.722}{0.001}{2}
\resultdef{finalstack/bird_C_finalstack_F1}{mid_psnr}{32.14}{0.05}{2}
\resultdef{finalstack/bird_C_finalstack_F1}{mid_ssim}{0.895}{0.000}{2}
\resultdef{finalstack/bird_C_finalstack_F1}{n_dynamic}{44350}{1018}{2}
\resultdef{finalstack/bird_C_finalstack_F1}{n_static}{83800}{8758}{2}
\resultdef{finalstack/bird_C_finalstack_F1}{psnr}{33.13}{0.04}{2}
\resultdef{finalstack/bird_C_finalstack_F1}{sensor_c_neg}{0.105}{0.000}{2}
\resultdef{finalstack/bird_C_finalstack_F1}{sensor_c_pos}{0.103}{0.000}{2}
\resultdef{finalstack/bird_C_finalstack_F1}{sensor_warp_max_dev}{0.249}{0.001}{2}
\resultdef{finalstack/bird_C_finalstack_F1}{ssim}{0.899}{0.000}{2}
\resultdef{finalstack/bird_C_finalstack_F1}{train_minutes}{79}{0}{2}
\resultdef{finalstack/bird_D_finalstack_F1}{iter_ms_p50}{188}{0}{2}
\resultdef{finalstack/bird_D_finalstack_F1}{iter_ms_p95}{229}{0}{2}
\resultdef{finalstack/bird_D_finalstack_F1}{lpips}{0.083}{0.005}{2}
\resultdef{finalstack/bird_D_finalstack_F1}{mask_lpips}{0.182}{0.005}{2}
\resultdef{finalstack/bird_D_finalstack_F1}{mask_psnr}{23.58}{0.17}{2}
\resultdef{finalstack/bird_D_finalstack_F1}{mask_ssim}{0.689}{0.004}{2}
\resultdef{finalstack/bird_D_finalstack_F1}{mid_lpips}{0.100}{0.005}{2}
\resultdef{finalstack/bird_D_finalstack_F1}{mid_mask_lpips}{0.212}{0.003}{2}
\resultdef{finalstack/bird_D_finalstack_F1}{mid_mask_psnr}{23.36}{0.04}{2}
\resultdef{finalstack/bird_D_finalstack_F1}{mid_mask_ssim}{0.691}{0.000}{2}
\resultdef{finalstack/bird_D_finalstack_F1}{mid_psnr}{29.66}{0.05}{2}
\resultdef{finalstack/bird_D_finalstack_F1}{mid_ssim}{0.871}{0.001}{2}
\resultdef{finalstack/bird_D_finalstack_F1}{n_dynamic}{85197}{955}{2}
\resultdef{finalstack/bird_D_finalstack_F1}{n_static}{111518}{11334}{2}
\resultdef{finalstack/bird_D_finalstack_F1}{psnr}{30.36}{0.18}{2}
\resultdef{finalstack/bird_D_finalstack_F1}{sensor_c_neg}{0.098}{0.000}{2}
\resultdef{finalstack/bird_D_finalstack_F1}{sensor_c_pos}{0.096}{0.000}{2}
\resultdef{finalstack/bird_D_finalstack_F1}{sensor_warp_max_dev}{0.293}{0.004}{2}
\resultdef{finalstack/bird_D_finalstack_F1}{ssim}{0.877}{0.002}{2}
\resultdef{finalstack/bird_D_finalstack_F1}{train_minutes}{80}{0}{2}
\resultdef{finalstack/excavator_C_finalstack_F1}{iter_ms_p50}{257}{2}{2}
\resultdef{finalstack/excavator_C_finalstack_F1}{iter_ms_p95}{297}{2}{2}
\resultdef{finalstack/excavator_C_finalstack_F1}{lpips}{0.068}{0.006}{2}
\resultdef{finalstack/excavator_C_finalstack_F1}{mask_lpips}{0.098}{0.006}{2}
\resultdef{finalstack/excavator_C_finalstack_F1}{mask_psnr}{26.89}{0.26}{2}
\resultdef{finalstack/excavator_C_finalstack_F1}{mask_ssim}{0.815}{0.005}{2}
\resultdef{finalstack/excavator_C_finalstack_F1}{mid_lpips}{0.077}{0.003}{2}
\resultdef{finalstack/excavator_C_finalstack_F1}{mid_mask_lpips}{0.113}{0.002}{2}
\resultdef{finalstack/excavator_C_finalstack_F1}{mid_mask_psnr}{25.87}{0.06}{2}
\resultdef{finalstack/excavator_C_finalstack_F1}{mid_mask_ssim}{0.799}{0.002}{2}
\resultdef{finalstack/excavator_C_finalstack_F1}{mid_psnr}{31.18}{0.21}{2}
\resultdef{finalstack/excavator_C_finalstack_F1}{mid_ssim}{0.919}{0.001}{2}
\resultdef{finalstack/excavator_C_finalstack_F1}{n_dynamic}{22058}{6481}{2}
\resultdef{finalstack/excavator_C_finalstack_F1}{n_static}{68725}{2799}{2}
\resultdef{finalstack/excavator_C_finalstack_F1}{psnr}{32.12}{0.38}{2}
\resultdef{finalstack/excavator_C_finalstack_F1}{sensor_c_neg}{0.127}{0.000}{2}
\resultdef{finalstack/excavator_C_finalstack_F1}{sensor_c_pos}{0.123}{0.000}{2}
\resultdef{finalstack/excavator_C_finalstack_F1}{sensor_warp_max_dev}{0.259}{0.003}{2}
\resultdef{finalstack/excavator_C_finalstack_F1}{ssim}{0.924}{0.002}{2}
\resultdef{finalstack/excavator_C_finalstack_F1}{train_minutes}{110}{1}{2}
\resultdef{finalstack/excavator_D_finalstack_F1}{iter_ms_p50}{245}{0}{2}
\resultdef{finalstack/excavator_D_finalstack_F1}{iter_ms_p95}{287}{1}{2}
\resultdef{finalstack/excavator_D_finalstack_F1}{lpips}{0.099}{0.003}{2}
\resultdef{finalstack/excavator_D_finalstack_F1}{mask_lpips}{0.144}{0.003}{2}
\resultdef{finalstack/excavator_D_finalstack_F1}{mask_psnr}{24.52}{0.02}{2}
\resultdef{finalstack/excavator_D_finalstack_F1}{mask_ssim}{0.758}{0.002}{2}
\resultdef{finalstack/excavator_D_finalstack_F1}{mid_lpips}{0.126}{0.004}{2}
\resultdef{finalstack/excavator_D_finalstack_F1}{mid_mask_lpips}{0.180}{0.002}{2}
\resultdef{finalstack/excavator_D_finalstack_F1}{mid_mask_psnr}{23.06}{0.00}{2}
\resultdef{finalstack/excavator_D_finalstack_F1}{mid_mask_ssim}{0.732}{0.005}{2}
\resultdef{finalstack/excavator_D_finalstack_F1}{mid_psnr}{28.13}{0.05}{2}
\resultdef{finalstack/excavator_D_finalstack_F1}{mid_ssim}{0.885}{0.003}{2}
\resultdef{finalstack/excavator_D_finalstack_F1}{n_dynamic}{25922}{1904}{2}
\resultdef{finalstack/excavator_D_finalstack_F1}{n_static}{82352}{943}{2}
\resultdef{finalstack/excavator_D_finalstack_F1}{psnr}{29.63}{0.03}{2}
\resultdef{finalstack/excavator_D_finalstack_F1}{sensor_c_neg}{0.120}{0.000}{2}
\resultdef{finalstack/excavator_D_finalstack_F1}{sensor_c_pos}{0.117}{0.000}{2}
\resultdef{finalstack/excavator_D_finalstack_F1}{sensor_warp_max_dev}{0.281}{0.001}{2}
\resultdef{finalstack/excavator_D_finalstack_F1}{ssim}{0.897}{0.002}{2}
\resultdef{finalstack/excavator_D_finalstack_F1}{train_minutes}{105}{0}{2}
\resultdef{finalstack/jeep_posefix_C_finalstack_F1}{iter_ms_p50}{363}{229}{2}
\resultdef{finalstack/jeep_posefix_C_finalstack_F1}{iter_ms_p95}{534}{419}{2}
\resultdef{finalstack/jeep_posefix_C_finalstack_F1}{lpips}{0.039}{0.001}{2}
\resultdef{finalstack/jeep_posefix_C_finalstack_F1}{mask_lpips}{0.085}{0.000}{2}
\resultdef{finalstack/jeep_posefix_C_finalstack_F1}{mask_psnr}{26.47}{0.12}{2}
\resultdef{finalstack/jeep_posefix_C_finalstack_F1}{mask_ssim}{0.769}{0.002}{2}
\resultdef{finalstack/jeep_posefix_C_finalstack_F1}{mid_lpips}{0.042}{0.001}{2}
\resultdef{finalstack/jeep_posefix_C_finalstack_F1}{mid_mask_lpips}{0.092}{0.001}{2}
\resultdef{finalstack/jeep_posefix_C_finalstack_F1}{mid_mask_psnr}{25.91}{0.07}{2}
\resultdef{finalstack/jeep_posefix_C_finalstack_F1}{mid_mask_ssim}{0.752}{0.001}{2}
\resultdef{finalstack/jeep_posefix_C_finalstack_F1}{mid_psnr}{31.18}{0.07}{2}
\resultdef{finalstack/jeep_posefix_C_finalstack_F1}{mid_ssim}{0.886}{0.001}{2}
\resultdef{finalstack/jeep_posefix_C_finalstack_F1}{n_dynamic}{37956}{10409}{2}
\resultdef{finalstack/jeep_posefix_C_finalstack_F1}{n_static}{86722}{7845}{2}
\resultdef{finalstack/jeep_posefix_C_finalstack_F1}{psnr}{31.64}{0.06}{2}
\resultdef{finalstack/jeep_posefix_C_finalstack_F1}{sensor_c_neg}{0.109}{0.001}{2}
\resultdef{finalstack/jeep_posefix_C_finalstack_F1}{sensor_c_pos}{0.108}{0.001}{2}
\resultdef{finalstack/jeep_posefix_C_finalstack_F1}{sensor_warp_max_dev}{0.255}{0.002}{2}
\resultdef{finalstack/jeep_posefix_C_finalstack_F1}{ssim}{0.890}{0.001}{2}
\resultdef{finalstack/jeep_posefix_C_finalstack_F1}{train_minutes}{166}{114}{2}
\resultdef{finalstack/jeep_posefix_D_finalstack_F1}{iter_ms_p50}{202}{1}{2}
\resultdef{finalstack/jeep_posefix_D_finalstack_F1}{iter_ms_p95}{238}{3}{2}
\resultdef{finalstack/jeep_posefix_D_finalstack_F1}{lpips}{0.069}{0.004}{2}
\resultdef{finalstack/jeep_posefix_D_finalstack_F1}{mask_lpips}{0.153}{0.005}{2}
\resultdef{finalstack/jeep_posefix_D_finalstack_F1}{mask_psnr}{23.01}{0.06}{2}
\resultdef{finalstack/jeep_posefix_D_finalstack_F1}{mask_ssim}{0.651}{0.003}{2}
\resultdef{finalstack/jeep_posefix_D_finalstack_F1}{mid_lpips}{0.075}{0.000}{2}
\resultdef{finalstack/jeep_posefix_D_finalstack_F1}{mid_mask_lpips}{0.178}{0.003}{2}
\resultdef{finalstack/jeep_posefix_D_finalstack_F1}{mid_mask_psnr}{22.24}{0.02}{2}
\resultdef{finalstack/jeep_posefix_D_finalstack_F1}{mid_mask_ssim}{0.620}{0.006}{2}
\resultdef{finalstack/jeep_posefix_D_finalstack_F1}{mid_psnr}{27.90}{0.03}{2}
\resultdef{finalstack/jeep_posefix_D_finalstack_F1}{mid_ssim}{0.847}{0.000}{2}
\resultdef{finalstack/jeep_posefix_D_finalstack_F1}{n_dynamic}{42565}{6958}{2}
\resultdef{finalstack/jeep_posefix_D_finalstack_F1}{n_static}{113291}{4718}{2}
\resultdef{finalstack/jeep_posefix_D_finalstack_F1}{psnr}{28.53}{0.13}{2}
\resultdef{finalstack/jeep_posefix_D_finalstack_F1}{sensor_c_neg}{0.102}{0.000}{2}
\resultdef{finalstack/jeep_posefix_D_finalstack_F1}{sensor_c_pos}{0.101}{0.000}{2}
\resultdef{finalstack/jeep_posefix_D_finalstack_F1}{sensor_warp_max_dev}{0.289}{0.003}{2}
\resultdef{finalstack/jeep_posefix_D_finalstack_F1}{ssim}{0.856}{0.002}{2}
\resultdef{finalstack/jeep_posefix_D_finalstack_F1}{train_minutes}{85}{1}{2}
\resultdef{finalstack/sunflower_C_finalstack_F1}{iter_ms_p50}{215}{1}{2}
\resultdef{finalstack/sunflower_C_finalstack_F1}{iter_ms_p95}{249}{1}{2}
\resultdef{finalstack/sunflower_C_finalstack_F1}{lpips}{0.042}{0.005}{2}
\resultdef{finalstack/sunflower_C_finalstack_F1}{mask_lpips}{0.072}{0.013}{2}
\resultdef{finalstack/sunflower_C_finalstack_F1}{mask_psnr}{24.20}{0.78}{2}
\resultdef{finalstack/sunflower_C_finalstack_F1}{mask_ssim}{0.772}{0.012}{2}
\resultdef{finalstack/sunflower_C_finalstack_F1}{mid_lpips}{0.049}{0.005}{2}
\resultdef{finalstack/sunflower_C_finalstack_F1}{mid_mask_lpips}{0.088}{0.013}{2}
\resultdef{finalstack/sunflower_C_finalstack_F1}{mid_mask_psnr}{22.91}{0.51}{2}
\resultdef{finalstack/sunflower_C_finalstack_F1}{mid_mask_ssim}{0.752}{0.009}{2}
\resultdef{finalstack/sunflower_C_finalstack_F1}{mid_psnr}{29.66}{0.34}{2}
\resultdef{finalstack/sunflower_C_finalstack_F1}{mid_ssim}{0.891}{0.002}{2}
\resultdef{finalstack/sunflower_C_finalstack_F1}{n_dynamic}{14590}{1400}{2}
\resultdef{finalstack/sunflower_C_finalstack_F1}{n_static}{140844}{192}{2}
\resultdef{finalstack/sunflower_C_finalstack_F1}{psnr}{30.36}{0.45}{2}
\resultdef{finalstack/sunflower_C_finalstack_F1}{sensor_c_neg}{0.116}{0.001}{2}
\resultdef{finalstack/sunflower_C_finalstack_F1}{sensor_c_pos}{0.115}{0.001}{2}
\resultdef{finalstack/sunflower_C_finalstack_F1}{sensor_warp_max_dev}{0.239}{0.001}{2}
\resultdef{finalstack/sunflower_C_finalstack_F1}{ssim}{0.894}{0.002}{2}
\resultdef{finalstack/sunflower_C_finalstack_F1}{train_minutes}{90}{0}{2}
\resultdef{finalstack/sunflower_D_finalstack_F1}{iter_ms_p50}{211}{2}{2}
\resultdef{finalstack/sunflower_D_finalstack_F1}{iter_ms_p95}{246}{3}{2}
\resultdef{finalstack/sunflower_D_finalstack_F1}{lpips}{0.092}{0.001}{2}
\resultdef{finalstack/sunflower_D_finalstack_F1}{mask_lpips}{0.182}{0.004}{2}
\resultdef{finalstack/sunflower_D_finalstack_F1}{mask_psnr}{19.83}{0.06}{2}
\resultdef{finalstack/sunflower_D_finalstack_F1}{mask_ssim}{0.668}{0.001}{2}
\resultdef{finalstack/sunflower_D_finalstack_F1}{mid_lpips}{0.104}{0.006}{2}
\resultdef{finalstack/sunflower_D_finalstack_F1}{mid_mask_lpips}{0.207}{0.005}{2}
\resultdef{finalstack/sunflower_D_finalstack_F1}{mid_mask_psnr}{19.27}{0.21}{2}
\resultdef{finalstack/sunflower_D_finalstack_F1}{mid_mask_ssim}{0.660}{0.000}{2}
\resultdef{finalstack/sunflower_D_finalstack_F1}{mid_psnr}{26.57}{0.22}{2}
\resultdef{finalstack/sunflower_D_finalstack_F1}{mid_ssim}{0.862}{0.002}{2}
\resultdef{finalstack/sunflower_D_finalstack_F1}{n_dynamic}{7804}{1584}{2}
\resultdef{finalstack/sunflower_D_finalstack_F1}{n_static}{160775}{13551}{2}
\resultdef{finalstack/sunflower_D_finalstack_F1}{psnr}{27.03}{0.10}{2}
\resultdef{finalstack/sunflower_D_finalstack_F1}{sensor_c_neg}{0.108}{0.000}{2}
\resultdef{finalstack/sunflower_D_finalstack_F1}{sensor_c_pos}{0.108}{0.000}{2}
\resultdef{finalstack/sunflower_D_finalstack_F1}{sensor_warp_max_dev}{0.272}{0.004}{2}
\resultdef{finalstack/sunflower_D_finalstack_F1}{ssim}{0.865}{0.001}{2}
\resultdef{finalstack/sunflower_D_finalstack_F1}{train_minutes}{89}{2}{2}
\resultdef{fixedC/bird_C}{lpips}{\ensuremath{+}0.012}{}{1}
\resultdef{fixedC/bird_C}{mask_psnr}{\ensuremath{-}1.31}{}{1}
\resultdef{fixedC/bird_C}{mid_mask_psnr}{\ensuremath{-}1.27}{}{1}
\resultdef{fixedC/bird_C}{mid_psnr}{\ensuremath{-}1.21}{}{1}
\resultdef{fixedC/bird_C}{psnr}{\ensuremath{-}1.17}{}{1}
\resultdef{fixedC/bird_D}{lpips}{\ensuremath{+}0.012}{}{1}
\resultdef{fixedC/bird_D}{mask_psnr}{\ensuremath{-}1.29}{}{1}
\resultdef{fixedC/bird_D}{mid_mask_psnr}{\ensuremath{-}1.97}{}{1}
\resultdef{fixedC/bird_D}{mid_psnr}{\ensuremath{-}1.63}{}{1}
\resultdef{fixedC/bird_D}{psnr}{\ensuremath{-}1.19}{}{1}
\resultdef{fixedC/excavator_C}{lpips}{\ensuremath{+}0.010}{}{1}
\resultdef{fixedC/excavator_C}{mask_psnr}{\ensuremath{-}1.27}{}{1}
\resultdef{fixedC/excavator_C}{mid_mask_psnr}{\ensuremath{-}1.44}{}{1}
\resultdef{fixedC/excavator_C}{mid_psnr}{\ensuremath{-}1.45}{}{1}
\resultdef{fixedC/excavator_C}{psnr}{\ensuremath{-}1.24}{}{1}
\resultdef{fixedC/excavator_D}{lpips}{\ensuremath{+}0.007}{}{1}
\resultdef{fixedC/excavator_D}{mask_psnr}{\ensuremath{-}1.10}{}{1}
\resultdef{fixedC/excavator_D}{mid_mask_psnr}{\ensuremath{-}1.42}{}{1}
\resultdef{fixedC/excavator_D}{mid_psnr}{\ensuremath{-}1.45}{}{1}
\resultdef{fixedC/excavator_D}{psnr}{\ensuremath{-}1.15}{}{1}
\resultdef{fixedC/jeep_posefix_C}{lpips}{\ensuremath{+}0.006}{}{1}
\resultdef{fixedC/jeep_posefix_C}{mask_psnr}{\ensuremath{-}0.79}{}{1}
\resultdef{fixedC/jeep_posefix_C}{mid_mask_psnr}{\ensuremath{-}1.02}{}{1}
\resultdef{fixedC/jeep_posefix_C}{mid_psnr}{\ensuremath{-}0.61}{}{1}
\resultdef{fixedC/jeep_posefix_C}{psnr}{\ensuremath{-}0.48}{}{1}
\resultdef{fixedC/sunflower_C}{lpips}{\ensuremath{+}0.010}{}{1}
\resultdef{fixedC/sunflower_C}{mask_psnr}{\ensuremath{-}1.22}{}{1}
\resultdef{fixedC/sunflower_C}{mid_mask_psnr}{\ensuremath{-}1.17}{}{1}
\resultdef{fixedC/sunflower_C}{mid_psnr}{\ensuremath{-}0.98}{}{1}
\resultdef{fixedC/sunflower_C}{psnr}{\ensuremath{-}0.87}{}{1}
\resultdef{flow/bird_B_bases-F10-fin}{iter_ms_p50}{81}{10}{3}
\resultdef{flow/bird_B_bases-F10-fin}{iter_ms_p95}{115}{13}{3}
\resultdef{flow/bird_B_bases-F10-fin}{lpips}{0.054}{0.001}{3}
\resultdef{flow/bird_B_bases-F10-fin}{mask_lpips}{0.111}{0.002}{3}
\resultdef{flow/bird_B_bases-F10-fin}{mask_psnr}{28.29}{0.04}{3}
\resultdef{flow/bird_B_bases-F10-fin}{mask_ssim}{0.799}{0.000}{3}
\resultdef{flow/bird_B_bases-F10-fin}{mid_lpips}{0.056}{0.001}{3}
\resultdef{flow/bird_B_bases-F10-fin}{mid_mask_lpips}{0.119}{0.003}{3}
\resultdef{flow/bird_B_bases-F10-fin}{mid_mask_psnr}{27.62}{0.01}{3}
\resultdef{flow/bird_B_bases-F10-fin}{mid_mask_ssim}{0.787}{0.000}{3}
\resultdef{flow/bird_B_bases-F10-fin}{mid_psnr}{33.91}{0.08}{3}
\resultdef{flow/bird_B_bases-F10-fin}{mid_ssim}{0.906}{0.001}{3}
\resultdef{flow/bird_B_bases-F10-fin}{n_dynamic}{27237}{2211}{3}
\resultdef{flow/bird_B_bases-F10-fin}{n_static}{54133}{3330}{3}
\resultdef{flow/bird_B_bases-F10-fin}{psnr}{34.31}{0.05}{3}
\resultdef{flow/bird_B_bases-F10-fin}{ssim}{0.908}{0.000}{3}
\resultdef{flow/bird_B_bases-F10-fin}{train_minutes}{38}{4}{3}
\resultdef{flow/bird_B_bases-F10-rgb}{iter_ms_p50}{21}{1}{3}
\resultdef{flow/bird_B_bases-F10-rgb}{iter_ms_p95}{22}{1}{3}
\resultdef{flow/bird_B_bases-F10-rgb}{lpips}{0.053}{0.001}{3}
\resultdef{flow/bird_B_bases-F10-rgb}{mask_lpips}{0.119}{0.004}{3}
\resultdef{flow/bird_B_bases-F10-rgb}{mask_psnr}{25.49}{0.24}{3}
\resultdef{flow/bird_B_bases-F10-rgb}{mask_ssim}{0.757}{0.002}{3}
\resultdef{flow/bird_B_bases-F10-rgb}{mid_lpips}{0.058}{0.002}{3}
\resultdef{flow/bird_B_bases-F10-rgb}{mid_mask_lpips}{0.139}{0.004}{3}
\resultdef{flow/bird_B_bases-F10-rgb}{mid_mask_psnr}{24.61}{0.22}{3}
\resultdef{flow/bird_B_bases-F10-rgb}{mid_mask_ssim}{0.742}{0.002}{3}
\resultdef{flow/bird_B_bases-F10-rgb}{mid_psnr}{32.22}{0.26}{3}
\resultdef{flow/bird_B_bases-F10-rgb}{mid_ssim}{0.904}{0.001}{3}
\resultdef{flow/bird_B_bases-F10-rgb}{n_dynamic}{26890}{1454}{3}
\resultdef{flow/bird_B_bases-F10-rgb}{n_static}{48944}{3304}{3}
\resultdef{flow/bird_B_bases-F10-rgb}{psnr}{32.96}{0.24}{3}
\resultdef{flow/bird_B_bases-F10-rgb}{ssim}{0.907}{0.001}{3}
\resultdef{flow/bird_B_bases-F10-rgb}{train_minutes}{10}{0}{3}
\resultdef{flow/bird_C_bases-F-ctrl}{iter_ms_p50}{69}{9}{3}
\resultdef{flow/bird_C_bases-F-ctrl}{iter_ms_p95}{78}{12}{3}
\resultdef{flow/bird_C_bases-F-ctrl}{lpips}{0.061}{0.001}{3}
\resultdef{flow/bird_C_bases-F-ctrl}{mask_lpips}{0.130}{0.002}{3}
\resultdef{flow/bird_C_bases-F-ctrl}{mask_psnr}{26.38}{0.01}{3}
\resultdef{flow/bird_C_bases-F-ctrl}{mask_ssim}{0.752}{0.001}{3}
\resultdef{flow/bird_C_bases-F-ctrl}{mid_lpips}{0.069}{0.001}{3}
\resultdef{flow/bird_C_bases-F-ctrl}{mid_mask_lpips}{0.153}{0.002}{3}
\resultdef{flow/bird_C_bases-F-ctrl}{mid_mask_psnr}{25.21}{0.16}{3}
\resultdef{flow/bird_C_bases-F-ctrl}{mid_mask_ssim}{0.734}{0.002}{3}
\resultdef{flow/bird_C_bases-F-ctrl}{mid_psnr}{31.89}{0.11}{3}
\resultdef{flow/bird_C_bases-F-ctrl}{mid_ssim}{0.893}{0.001}{3}
\resultdef{flow/bird_C_bases-F-ctrl}{n_dynamic}{39460}{10833}{3}
\resultdef{flow/bird_C_bases-F-ctrl}{n_static}{67439}{3538}{3}
\resultdef{flow/bird_C_bases-F-ctrl}{psnr}{32.80}{0.01}{3}
\resultdef{flow/bird_C_bases-F-ctrl}{ssim}{0.897}{0.000}{3}
\resultdef{flow/bird_C_bases-F-ctrl}{train_minutes}{30}{4}{3}
\resultdef{flow/bird_C_bases-F-fin}{iter_ms_p50}{78}{10}{3}
\resultdef{flow/bird_C_bases-F-fin}{iter_ms_p95}{113}{13}{3}
\resultdef{flow/bird_C_bases-F-fin}{lpips}{0.055}{0.000}{3}
\resultdef{flow/bird_C_bases-F-fin}{mask_lpips}{0.111}{0.001}{3}
\resultdef{flow/bird_C_bases-F-fin}{mask_psnr}{27.15}{0.12}{3}
\resultdef{flow/bird_C_bases-F-fin}{mask_ssim}{0.768}{0.002}{3}
\resultdef{flow/bird_C_bases-F-fin}{mid_lpips}{0.061}{0.000}{3}
\resultdef{flow/bird_C_bases-F-fin}{mid_mask_lpips}{0.129}{0.002}{3}
\resultdef{flow/bird_C_bases-F-fin}{mid_mask_psnr}{25.96}{0.06}{3}
\resultdef{flow/bird_C_bases-F-fin}{mid_mask_ssim}{0.749}{0.002}{3}
\resultdef{flow/bird_C_bases-F-fin}{mid_psnr}{32.47}{0.08}{3}
\resultdef{flow/bird_C_bases-F-fin}{mid_ssim}{0.897}{0.001}{3}
\resultdef{flow/bird_C_bases-F-fin}{n_dynamic}{49067}{5371}{3}
\resultdef{flow/bird_C_bases-F-fin}{n_static}{67272}{14031}{3}
\resultdef{flow/bird_C_bases-F-fin}{psnr}{33.34}{0.08}{3}
\resultdef{flow/bird_C_bases-F-fin}{ssim}{0.901}{0.000}{3}
\resultdef{flow/bird_C_bases-F-fin}{train_minutes}{37}{4}{3}
\resultdef{flow/bird_C_bases-F10-ctrl}{iter_ms_p50}{79}{1}{3}
\resultdef{flow/bird_C_bases-F10-ctrl}{iter_ms_p95}{87}{2}{3}
\resultdef{flow/bird_C_bases-F10-ctrl}{lpips}{0.069}{0.001}{3}
\resultdef{flow/bird_C_bases-F10-ctrl}{mask_lpips}{0.150}{0.001}{3}
\resultdef{flow/bird_C_bases-F10-ctrl}{mask_psnr}{25.31}{0.02}{3}
\resultdef{flow/bird_C_bases-F10-ctrl}{mask_ssim}{0.739}{0.001}{3}
\resultdef{flow/bird_C_bases-F10-ctrl}{mid_lpips}{0.079}{0.001}{3}
\resultdef{flow/bird_C_bases-F10-ctrl}{mid_mask_lpips}{0.179}{0.001}{3}
\resultdef{flow/bird_C_bases-F10-ctrl}{mid_mask_psnr}{23.90}{0.01}{3}
\resultdef{flow/bird_C_bases-F10-ctrl}{mid_mask_ssim}{0.720}{0.000}{3}
\resultdef{flow/bird_C_bases-F10-ctrl}{mid_psnr}{30.85}{0.04}{3}
\resultdef{flow/bird_C_bases-F10-ctrl}{mid_ssim}{0.890}{0.000}{3}
\resultdef{flow/bird_C_bases-F10-ctrl}{n_dynamic}{37681}{3936}{3}
\resultdef{flow/bird_C_bases-F10-ctrl}{n_static}{67568}{5028}{3}
\resultdef{flow/bird_C_bases-F10-ctrl}{psnr}{31.90}{0.05}{3}
\resultdef{flow/bird_C_bases-F10-ctrl}{ssim}{0.894}{0.000}{3}
\resultdef{flow/bird_C_bases-F10-ctrl}{train_minutes}{34}{0}{3}
\resultdef{flow/bird_C_bases-F10-fin}{iter_ms_p50}{92}{2}{3}
\resultdef{flow/bird_C_bases-F10-fin}{iter_ms_p95}{129}{3}{3}
\resultdef{flow/bird_C_bases-F10-fin}{lpips}{0.063}{0.001}{3}
\resultdef{flow/bird_C_bases-F10-fin}{mask_lpips}{0.132}{0.004}{3}
\resultdef{flow/bird_C_bases-F10-fin}{mask_psnr}{25.98}{0.20}{3}
\resultdef{flow/bird_C_bases-F10-fin}{mask_ssim}{0.754}{0.003}{3}
\resultdef{flow/bird_C_bases-F10-fin}{mid_lpips}{0.071}{0.001}{3}
\resultdef{flow/bird_C_bases-F10-fin}{mid_mask_lpips}{0.156}{0.004}{3}
\resultdef{flow/bird_C_bases-F10-fin}{mid_mask_psnr}{24.63}{0.12}{3}
\resultdef{flow/bird_C_bases-F10-fin}{mid_mask_ssim}{0.734}{0.003}{3}
\resultdef{flow/bird_C_bases-F10-fin}{mid_psnr}{31.30}{0.06}{3}
\resultdef{flow/bird_C_bases-F10-fin}{mid_ssim}{0.893}{0.000}{3}
\resultdef{flow/bird_C_bases-F10-fin}{n_dynamic}{51855}{13167}{3}
\resultdef{flow/bird_C_bases-F10-fin}{n_static}{63706}{2784}{3}
\resultdef{flow/bird_C_bases-F10-fin}{psnr}{32.34}{0.10}{3}
\resultdef{flow/bird_C_bases-F10-fin}{ssim}{0.898}{0.000}{3}
\resultdef{flow/bird_C_bases-F10-fin}{train_minutes}{43}{1}{3}
\resultdef{flow/bird_C_bases-F10-finCMAXC}{iter_ms_p50}{81}{9}{3}
\resultdef{flow/bird_C_bases-F10-finCMAXC}{iter_ms_p95}{118}{11}{3}
\resultdef{flow/bird_C_bases-F10-finCMAXC}{lpips}{0.063}{0.001}{3}
\resultdef{flow/bird_C_bases-F10-finCMAXC}{mask_lpips}{0.133}{0.002}{3}
\resultdef{flow/bird_C_bases-F10-finCMAXC}{mask_psnr}{25.97}{0.07}{3}
\resultdef{flow/bird_C_bases-F10-finCMAXC}{mask_ssim}{0.754}{0.001}{3}
\resultdef{flow/bird_C_bases-F10-finCMAXC}{mid_lpips}{0.071}{0.002}{3}
\resultdef{flow/bird_C_bases-F10-finCMAXC}{mid_mask_lpips}{0.156}{0.003}{3}
\resultdef{flow/bird_C_bases-F10-finCMAXC}{mid_mask_psnr}{24.64}{0.08}{3}
\resultdef{flow/bird_C_bases-F10-finCMAXC}{mid_mask_ssim}{0.734}{0.001}{3}
\resultdef{flow/bird_C_bases-F10-finCMAXC}{mid_psnr}{31.28}{0.05}{3}
\resultdef{flow/bird_C_bases-F10-finCMAXC}{mid_ssim}{0.893}{0.000}{3}
\resultdef{flow/bird_C_bases-F10-finCMAXC}{n_dynamic}{47941}{11666}{3}
\resultdef{flow/bird_C_bases-F10-finCMAXC}{n_static}{61794}{5219}{3}
\resultdef{flow/bird_C_bases-F10-finCMAXC}{psnr}{32.33}{0.05}{3}
\resultdef{flow/bird_C_bases-F10-finCMAXC}{ssim}{0.897}{0.000}{3}
\resultdef{flow/bird_C_bases-F10-finCMAXC}{train_minutes}{38}{4}{3}
\resultdef{flow/bird_C_bases-F10-looBASES}{iter_ms_p50}{76}{4}{3}
\resultdef{flow/bird_C_bases-F10-looBASES}{iter_ms_p95}{113}{5}{3}
\resultdef{flow/bird_C_bases-F10-looBASES}{lpips}{0.065}{0.000}{3}
\resultdef{flow/bird_C_bases-F10-looBASES}{mask_lpips}{0.138}{0.001}{3}
\resultdef{flow/bird_C_bases-F10-looBASES}{mask_psnr}{25.80}{0.08}{3}
\resultdef{flow/bird_C_bases-F10-looBASES}{mask_ssim}{0.753}{0.001}{3}
\resultdef{flow/bird_C_bases-F10-looBASES}{mid_lpips}{0.072}{0.001}{3}
\resultdef{flow/bird_C_bases-F10-looBASES}{mid_mask_lpips}{0.160}{0.001}{3}
\resultdef{flow/bird_C_bases-F10-looBASES}{mid_mask_psnr}{24.49}{0.04}{3}
\resultdef{flow/bird_C_bases-F10-looBASES}{mid_mask_ssim}{0.734}{0.001}{3}
\resultdef{flow/bird_C_bases-F10-looBASES}{mid_psnr}{31.23}{0.04}{3}
\resultdef{flow/bird_C_bases-F10-looBASES}{mid_ssim}{0.893}{0.001}{3}
\resultdef{flow/bird_C_bases-F10-looBASES}{n_dynamic}{42550}{4444}{3}
\resultdef{flow/bird_C_bases-F10-looBASES}{n_static}{80098}{10873}{3}
\resultdef{flow/bird_C_bases-F10-looBASES}{psnr}{32.24}{0.02}{3}
\resultdef{flow/bird_C_bases-F10-looBASES}{ssim}{0.897}{0.001}{3}
\resultdef{flow/bird_C_bases-F10-looBASES}{train_minutes}{37}{2}{3}
\resultdef{flow/bird_C_bases-F10-looCGRAD}{iter_ms_p50}{91}{8}{3}
\resultdef{flow/bird_C_bases-F10-looCGRAD}{iter_ms_p95}{128}{8}{3}
\resultdef{flow/bird_C_bases-F10-looCGRAD}{lpips}{0.067}{0.001}{3}
\resultdef{flow/bird_C_bases-F10-looCGRAD}{mask_lpips}{0.139}{0.002}{3}
\resultdef{flow/bird_C_bases-F10-looCGRAD}{mask_psnr}{25.58}{0.04}{3}
\resultdef{flow/bird_C_bases-F10-looCGRAD}{mask_ssim}{0.750}{0.001}{3}
\resultdef{flow/bird_C_bases-F10-looCGRAD}{mid_lpips}{0.076}{0.001}{3}
\resultdef{flow/bird_C_bases-F10-looCGRAD}{mid_mask_lpips}{0.164}{0.002}{3}
\resultdef{flow/bird_C_bases-F10-looCGRAD}{mid_mask_psnr}{24.14}{0.07}{3}
\resultdef{flow/bird_C_bases-F10-looCGRAD}{mid_mask_ssim}{0.730}{0.002}{3}
\resultdef{flow/bird_C_bases-F10-looCGRAD}{mid_psnr}{30.75}{0.04}{3}
\resultdef{flow/bird_C_bases-F10-looCGRAD}{mid_ssim}{0.891}{0.000}{3}
\resultdef{flow/bird_C_bases-F10-looCGRAD}{n_dynamic}{49144}{1934}{3}
\resultdef{flow/bird_C_bases-F10-looCGRAD}{n_static}{67550}{6410}{3}
\resultdef{flow/bird_C_bases-F10-looCGRAD}{psnr}{31.81}{0.07}{3}
\resultdef{flow/bird_C_bases-F10-looCGRAD}{ssim}{0.895}{0.000}{3}
\resultdef{flow/bird_C_bases-F10-looCGRAD}{train_minutes}{42}{3}{3}
\resultdef{flow/bird_C_bases-F10-looCMAX}{iter_ms_p50}{76}{1}{3}
\resultdef{flow/bird_C_bases-F10-looCMAX}{iter_ms_p95}{91}{15}{3}
\resultdef{flow/bird_C_bases-F10-looCMAX}{lpips}{0.063}{0.000}{3}
\resultdef{flow/bird_C_bases-F10-looCMAX}{mask_lpips}{0.132}{0.001}{3}
\resultdef{flow/bird_C_bases-F10-looCMAX}{mask_psnr}{25.94}{0.07}{3}
\resultdef{flow/bird_C_bases-F10-looCMAX}{mask_ssim}{0.754}{0.001}{3}
\resultdef{flow/bird_C_bases-F10-looCMAX}{mid_lpips}{0.071}{0.000}{3}
\resultdef{flow/bird_C_bases-F10-looCMAX}{mid_mask_lpips}{0.158}{0.000}{3}
\resultdef{flow/bird_C_bases-F10-looCMAX}{mid_mask_psnr}{24.53}{0.12}{3}
\resultdef{flow/bird_C_bases-F10-looCMAX}{mid_mask_ssim}{0.733}{0.002}{3}
\resultdef{flow/bird_C_bases-F10-looCMAX}{mid_psnr}{31.23}{0.08}{3}
\resultdef{flow/bird_C_bases-F10-looCMAX}{mid_ssim}{0.894}{0.000}{3}
\resultdef{flow/bird_C_bases-F10-looCMAX}{n_dynamic}{49642}{4210}{3}
\resultdef{flow/bird_C_bases-F10-looCMAX}{n_static}{60413}{4613}{3}
\resultdef{flow/bird_C_bases-F10-looCMAX}{psnr}{32.31}{0.04}{3}
\resultdef{flow/bird_C_bases-F10-looCMAX}{ssim}{0.898}{0.000}{3}
\resultdef{flow/bird_C_bases-F10-looCMAX}{train_minutes}{34}{2}{3}
\resultdef{flow/bird_C_bases-F10-looTL}{iter_ms_p50}{74}{7}{3}
\resultdef{flow/bird_C_bases-F10-looTL}{iter_ms_p95}{110}{8}{3}
\resultdef{flow/bird_C_bases-F10-looTL}{lpips}{0.067}{0.001}{3}
\resultdef{flow/bird_C_bases-F10-looTL}{mask_lpips}{0.146}{0.004}{3}
\resultdef{flow/bird_C_bases-F10-looTL}{mask_psnr}{25.40}{0.10}{3}
\resultdef{flow/bird_C_bases-F10-looTL}{mask_ssim}{0.742}{0.001}{3}
\resultdef{flow/bird_C_bases-F10-looTL}{mid_lpips}{0.076}{0.001}{3}
\resultdef{flow/bird_C_bases-F10-looTL}{mid_mask_lpips}{0.171}{0.005}{3}
\resultdef{flow/bird_C_bases-F10-looTL}{mid_mask_psnr}{24.09}{0.07}{3}
\resultdef{flow/bird_C_bases-F10-looTL}{mid_mask_ssim}{0.722}{0.001}{3}
\resultdef{flow/bird_C_bases-F10-looTL}{mid_psnr}{31.02}{0.05}{3}
\resultdef{flow/bird_C_bases-F10-looTL}{mid_ssim}{0.891}{0.000}{3}
\resultdef{flow/bird_C_bases-F10-looTL}{n_dynamic}{39762}{7809}{3}
\resultdef{flow/bird_C_bases-F10-looTL}{n_static}{72400}{11702}{3}
\resultdef{flow/bird_C_bases-F10-looTL}{psnr}{32.02}{0.02}{3}
\resultdef{flow/bird_C_bases-F10-looTL}{ssim}{0.895}{0.000}{3}
\resultdef{flow/bird_C_bases-F10-looTL}{train_minutes}{35}{3}{3}
\resultdef{flow/bird_C_bases-F10-rgb}{iter_ms_p50}{21}{0}{3}
\resultdef{flow/bird_C_bases-F10-rgb}{iter_ms_p95}{24}{1}{3}
\resultdef{flow/bird_C_bases-F10-rgb}{lpips}{0.084}{0.002}{3}
\resultdef{flow/bird_C_bases-F10-rgb}{mask_lpips}{0.185}{0.004}{3}
\resultdef{flow/bird_C_bases-F10-rgb}{mask_psnr}{21.58}{0.15}{3}
\resultdef{flow/bird_C_bases-F10-rgb}{mask_ssim}{0.682}{0.003}{3}
\resultdef{flow/bird_C_bases-F10-rgb}{mid_lpips}{0.105}{0.003}{3}
\resultdef{flow/bird_C_bases-F10-rgb}{mid_mask_lpips}{0.231}{0.002}{3}
\resultdef{flow/bird_C_bases-F10-rgb}{mid_mask_psnr}{20.09}{0.18}{3}
\resultdef{flow/bird_C_bases-F10-rgb}{mid_mask_ssim}{0.660}{0.003}{3}
\resultdef{flow/bird_C_bases-F10-rgb}{mid_psnr}{26.86}{0.35}{3}
\resultdef{flow/bird_C_bases-F10-rgb}{mid_ssim}{0.877}{0.002}{3}
\resultdef{flow/bird_C_bases-F10-rgb}{n_dynamic}{46196}{12820}{3}
\resultdef{flow/bird_C_bases-F10-rgb}{n_static}{75093}{4150}{3}
\resultdef{flow/bird_C_bases-F10-rgb}{psnr}{28.52}{0.24}{3}
\resultdef{flow/bird_C_bases-F10-rgb}{ssim}{0.886}{0.001}{3}
\resultdef{flow/bird_C_bases-F10-rgb}{train_minutes}{10}{0}{3}
\resultdef{flow/bird_C_bases-L1cg-ctrl}{iter_ms_p50}{211}{}{1}
\resultdef{flow/bird_C_bases-L1cg-ctrl}{iter_ms_p95}{303}{}{1}
\resultdef{flow/bird_C_bases-L1cg-ctrl}{lpips}{0.063}{}{1}
\resultdef{flow/bird_C_bases-L1cg-ctrl}{mask_lpips}{0.133}{}{1}
\resultdef{flow/bird_C_bases-L1cg-ctrl}{mask_psnr}{26.40}{}{1}
\resultdef{flow/bird_C_bases-L1cg-ctrl}{mask_ssim}{0.752}{}{1}
\resultdef{flow/bird_C_bases-L1cg-ctrl}{mid_lpips}{0.071}{}{1}
\resultdef{flow/bird_C_bases-L1cg-ctrl}{mid_mask_lpips}{0.155}{}{1}
\resultdef{flow/bird_C_bases-L1cg-ctrl}{mid_mask_psnr}{25.30}{}{1}
\resultdef{flow/bird_C_bases-L1cg-ctrl}{mid_mask_ssim}{0.735}{}{1}
\resultdef{flow/bird_C_bases-L1cg-ctrl}{mid_psnr}{31.90}{}{1}
\resultdef{flow/bird_C_bases-L1cg-ctrl}{mid_ssim}{0.893}{}{1}
\resultdef{flow/bird_C_bases-L1cg-ctrl}{n_dynamic}{38342}{}{1}
\resultdef{flow/bird_C_bases-L1cg-ctrl}{n_static}{70691}{}{1}
\resultdef{flow/bird_C_bases-L1cg-ctrl}{psnr}{32.72}{}{1}
\resultdef{flow/bird_C_bases-L1cg-ctrl}{ssim}{0.897}{}{1}
\resultdef{flow/bird_C_bases-L1cg-ctrl}{train_minutes}{102}{}{1}
\resultdef{flow/bird_C_bases-L1cg-tr5L}{iter_ms_p50}{190}{}{1}
\resultdef{flow/bird_C_bases-L1cg-tr5L}{iter_ms_p95}{261}{}{1}
\resultdef{flow/bird_C_bases-L1cg-tr5L}{lpips}{0.062}{}{1}
\resultdef{flow/bird_C_bases-L1cg-tr5L}{mask_lpips}{0.135}{}{1}
\resultdef{flow/bird_C_bases-L1cg-tr5L}{mask_psnr}{26.30}{}{1}
\resultdef{flow/bird_C_bases-L1cg-tr5L}{mask_ssim}{0.749}{}{1}
\resultdef{flow/bird_C_bases-L1cg-tr5L}{mid_lpips}{0.072}{}{1}
\resultdef{flow/bird_C_bases-L1cg-tr5L}{mid_mask_lpips}{0.166}{}{1}
\resultdef{flow/bird_C_bases-L1cg-tr5L}{mid_mask_psnr}{24.68}{}{1}
\resultdef{flow/bird_C_bases-L1cg-tr5L}{mid_mask_ssim}{0.726}{}{1}
\resultdef{flow/bird_C_bases-L1cg-tr5L}{mid_psnr}{31.59}{}{1}
\resultdef{flow/bird_C_bases-L1cg-tr5L}{mid_ssim}{0.893}{}{1}
\resultdef{flow/bird_C_bases-L1cg-tr5L}{n_dynamic}{33247}{}{1}
\resultdef{flow/bird_C_bases-L1cg-tr5L}{n_static}{69430}{}{1}
\resultdef{flow/bird_C_bases-L1cg-tr5L}{psnr}{32.82}{}{1}
\resultdef{flow/bird_C_bases-L1cg-tr5L}{ssim}{0.897}{}{1}
\resultdef{flow/bird_C_bases-L1cg-tr5L}{train_minutes}{82}{}{1}
\resultdef{flow/bird_C_bases-L1cg10-bidir}{iter_ms_p50}{95}{}{1}
\resultdef{flow/bird_C_bases-L1cg10-bidir}{iter_ms_p95}{112}{}{1}
\resultdef{flow/bird_C_bases-L1cg10-bidir}{lpips}{0.070}{}{1}
\resultdef{flow/bird_C_bases-L1cg10-bidir}{mask_lpips}{0.151}{}{1}
\resultdef{flow/bird_C_bases-L1cg10-bidir}{mask_psnr}{25.28}{}{1}
\resultdef{flow/bird_C_bases-L1cg10-bidir}{mask_ssim}{0.741}{}{1}
\resultdef{flow/bird_C_bases-L1cg10-bidir}{mid_lpips}{0.078}{}{1}
\resultdef{flow/bird_C_bases-L1cg10-bidir}{mid_mask_lpips}{0.174}{}{1}
\resultdef{flow/bird_C_bases-L1cg10-bidir}{mid_mask_psnr}{24.10}{}{1}
\resultdef{flow/bird_C_bases-L1cg10-bidir}{mid_mask_ssim}{0.724}{}{1}
\resultdef{flow/bird_C_bases-L1cg10-bidir}{mid_psnr}{30.74}{}{1}
\resultdef{flow/bird_C_bases-L1cg10-bidir}{mid_ssim}{0.890}{}{1}
\resultdef{flow/bird_C_bases-L1cg10-bidir}{n_dynamic}{40276}{}{1}
\resultdef{flow/bird_C_bases-L1cg10-bidir}{n_static}{88319}{}{1}
\resultdef{flow/bird_C_bases-L1cg10-bidir}{psnr}{31.66}{}{1}
\resultdef{flow/bird_C_bases-L1cg10-bidir}{ssim}{0.894}{}{1}
\resultdef{flow/bird_C_bases-L1cg10-bidir}{tides_auc_g2s}{0.597}{}{1}
\resultdef{flow/bird_C_bases-L1cg10-bidir}{tides_auc_s2g}{0.915}{}{1}
\resultdef{flow/bird_C_bases-L1cg10-bidir}{tides_f1}{0.640}{}{1}
\resultdef{flow/bird_C_bases-L1cg10-bidir}{tides_f1_off}{0.618}{}{1}
\resultdef{flow/bird_C_bases-L1cg10-bidir}{tides_f1_on}{0.663}{}{1}
\resultdef{flow/bird_C_bases-L1cg10-bidir}{tides_lnn}{0.324}{}{1}
\resultdef{flow/bird_C_bases-L1cg10-bidir}{tides_ratio}{0.50}{}{1}
\resultdef{flow/bird_C_bases-L1cg10-bidir}{train_minutes}{42}{}{1}
\resultdef{flow/bird_C_bases-L1cg10-ctrl}{iter_ms_p50}{92}{1}{3}
\resultdef{flow/bird_C_bases-L1cg10-ctrl}{iter_ms_p95}{107}{2}{3}
\resultdef{flow/bird_C_bases-L1cg10-ctrl}{lpips}{0.069}{0.000}{3}
\resultdef{flow/bird_C_bases-L1cg10-ctrl}{mask_lpips}{0.151}{0.002}{3}
\resultdef{flow/bird_C_bases-L1cg10-ctrl}{mask_psnr}{25.32}{0.15}{3}
\resultdef{flow/bird_C_bases-L1cg10-ctrl}{mask_ssim}{0.740}{0.001}{3}
\resultdef{flow/bird_C_bases-L1cg10-ctrl}{mid_lpips}{0.078}{0.001}{3}
\resultdef{flow/bird_C_bases-L1cg10-ctrl}{mid_mask_lpips}{0.179}{0.001}{3}
\resultdef{flow/bird_C_bases-L1cg10-ctrl}{mid_mask_psnr}{24.01}{0.09}{3}
\resultdef{flow/bird_C_bases-L1cg10-ctrl}{mid_mask_ssim}{0.722}{0.002}{3}
\resultdef{flow/bird_C_bases-L1cg10-ctrl}{mid_psnr}{30.93}{0.07}{3}
\resultdef{flow/bird_C_bases-L1cg10-ctrl}{mid_ssim}{0.891}{0.000}{3}
\resultdef{flow/bird_C_bases-L1cg10-ctrl}{n_dynamic}{36679}{8065}{3}
\resultdef{flow/bird_C_bases-L1cg10-ctrl}{n_static}{74535}{12232}{3}
\resultdef{flow/bird_C_bases-L1cg10-ctrl}{psnr}{31.94}{0.10}{3}
\resultdef{flow/bird_C_bases-L1cg10-ctrl}{ssim}{0.895}{0.000}{3}
\resultdef{flow/bird_C_bases-L1cg10-ctrl}{tides_auc_g2s}{0.604}{0.002}{3}
\resultdef{flow/bird_C_bases-L1cg10-ctrl}{tides_auc_s2g}{0.925}{0.001}{3}
\resultdef{flow/bird_C_bases-L1cg10-ctrl}{tides_f1}{0.655}{0.003}{3}
\resultdef{flow/bird_C_bases-L1cg10-ctrl}{tides_f1_off}{0.632}{0.003}{3}
\resultdef{flow/bird_C_bases-L1cg10-ctrl}{tides_f1_on}{0.678}{0.002}{3}
\resultdef{flow/bird_C_bases-L1cg10-ctrl}{tides_lnn}{0.316}{0.001}{3}
\resultdef{flow/bird_C_bases-L1cg10-ctrl}{tides_ratio}{0.50}{0.01}{3}
\resultdef{flow/bird_C_bases-L1cg10-ctrl}{train_minutes}{41}{1}{3}
\resultdef{flow/bird_C_bases-L1cg10-est31}{iter_ms_p50}{92}{}{1}
\resultdef{flow/bird_C_bases-L1cg10-est31}{iter_ms_p95}{106}{}{1}
\resultdef{flow/bird_C_bases-L1cg10-est31}{lpips}{0.071}{}{1}
\resultdef{flow/bird_C_bases-L1cg10-est31}{mask_lpips}{0.154}{}{1}
\resultdef{flow/bird_C_bases-L1cg10-est31}{mask_psnr}{25.34}{}{1}
\resultdef{flow/bird_C_bases-L1cg10-est31}{mask_ssim}{0.742}{}{1}
\resultdef{flow/bird_C_bases-L1cg10-est31}{mid_lpips}{0.079}{}{1}
\resultdef{flow/bird_C_bases-L1cg10-est31}{mid_mask_lpips}{0.176}{}{1}
\resultdef{flow/bird_C_bases-L1cg10-est31}{mid_mask_psnr}{24.21}{}{1}
\resultdef{flow/bird_C_bases-L1cg10-est31}{mid_mask_ssim}{0.724}{}{1}
\resultdef{flow/bird_C_bases-L1cg10-est31}{mid_psnr}{30.88}{}{1}
\resultdef{flow/bird_C_bases-L1cg10-est31}{mid_ssim}{0.891}{}{1}
\resultdef{flow/bird_C_bases-L1cg10-est31}{n_dynamic}{35152}{}{1}
\resultdef{flow/bird_C_bases-L1cg10-est31}{n_static}{65269}{}{1}
\resultdef{flow/bird_C_bases-L1cg10-est31}{psnr}{31.82}{}{1}
\resultdef{flow/bird_C_bases-L1cg10-est31}{ssim}{0.895}{}{1}
\resultdef{flow/bird_C_bases-L1cg10-est31}{tides_auc_g2s}{0.604}{}{1}
\resultdef{flow/bird_C_bases-L1cg10-est31}{tides_auc_s2g}{0.924}{}{1}
\resultdef{flow/bird_C_bases-L1cg10-est31}{tides_f1}{0.654}{}{1}
\resultdef{flow/bird_C_bases-L1cg10-est31}{tides_f1_off}{0.630}{}{1}
\resultdef{flow/bird_C_bases-L1cg10-est31}{tides_f1_on}{0.678}{}{1}
\resultdef{flow/bird_C_bases-L1cg10-est31}{tides_lnn}{0.316}{}{1}
\resultdef{flow/bird_C_bases-L1cg10-est31}{tides_ratio}{0.50}{}{1}
\resultdef{flow/bird_C_bases-L1cg10-est31}{train_minutes}{42}{}{1}
\resultdef{flow/bird_C_bases-L1cg10-nb128}{iter_ms_p50}{93}{}{1}
\resultdef{flow/bird_C_bases-L1cg10-nb128}{iter_ms_p95}{108}{}{1}
\resultdef{flow/bird_C_bases-L1cg10-nb128}{lpips}{0.066}{}{1}
\resultdef{flow/bird_C_bases-L1cg10-nb128}{mask_lpips}{0.140}{}{1}
\resultdef{flow/bird_C_bases-L1cg10-nb128}{mask_psnr}{25.64}{}{1}
\resultdef{flow/bird_C_bases-L1cg10-nb128}{mask_ssim}{0.744}{}{1}
\resultdef{flow/bird_C_bases-L1cg10-nb128}{mid_lpips}{0.074}{}{1}
\resultdef{flow/bird_C_bases-L1cg10-nb128}{mid_mask_lpips}{0.166}{}{1}
\resultdef{flow/bird_C_bases-L1cg10-nb128}{mid_mask_psnr}{24.26}{}{1}
\resultdef{flow/bird_C_bases-L1cg10-nb128}{mid_mask_ssim}{0.723}{}{1}
\resultdef{flow/bird_C_bases-L1cg10-nb128}{mid_psnr}{31.02}{}{1}
\resultdef{flow/bird_C_bases-L1cg10-nb128}{mid_ssim}{0.891}{}{1}
\resultdef{flow/bird_C_bases-L1cg10-nb128}{n_dynamic}{33944}{}{1}
\resultdef{flow/bird_C_bases-L1cg10-nb128}{n_static}{59948}{}{1}
\resultdef{flow/bird_C_bases-L1cg10-nb128}{psnr}{32.04}{}{1}
\resultdef{flow/bird_C_bases-L1cg10-nb128}{ssim}{0.895}{}{1}
\resultdef{flow/bird_C_bases-L1cg10-nb128}{tides_auc_g2s}{0.612}{}{1}
\resultdef{flow/bird_C_bases-L1cg10-nb128}{tides_auc_s2g}{0.930}{}{1}
\resultdef{flow/bird_C_bases-L1cg10-nb128}{tides_f1}{0.661}{}{1}
\resultdef{flow/bird_C_bases-L1cg10-nb128}{tides_f1_off}{0.638}{}{1}
\resultdef{flow/bird_C_bases-L1cg10-nb128}{tides_f1_on}{0.683}{}{1}
\resultdef{flow/bird_C_bases-L1cg10-nb128}{tides_lnn}{0.311}{}{1}
\resultdef{flow/bird_C_bases-L1cg10-nb128}{tides_ratio}{0.49}{}{1}
\resultdef{flow/bird_C_bases-L1cg10-nb128}{train_minutes}{41}{}{1}
\resultdef{flow/bird_C_bases-L1cg10-nb64}{iter_ms_p50}{91}{2}{3}
\resultdef{flow/bird_C_bases-L1cg10-nb64}{iter_ms_p95}{105}{1}{3}
\resultdef{flow/bird_C_bases-L1cg10-nb64}{lpips}{0.067}{0.000}{3}
\resultdef{flow/bird_C_bases-L1cg10-nb64}{mask_lpips}{0.143}{0.001}{3}
\resultdef{flow/bird_C_bases-L1cg10-nb64}{mask_psnr}{25.57}{0.06}{3}
\resultdef{flow/bird_C_bases-L1cg10-nb64}{mask_ssim}{0.744}{0.000}{3}
\resultdef{flow/bird_C_bases-L1cg10-nb64}{mid_lpips}{0.076}{0.000}{3}
\resultdef{flow/bird_C_bases-L1cg10-nb64}{mid_mask_lpips}{0.170}{0.001}{3}
\resultdef{flow/bird_C_bases-L1cg10-nb64}{mid_mask_psnr}{24.20}{0.04}{3}
\resultdef{flow/bird_C_bases-L1cg10-nb64}{mid_mask_ssim}{0.724}{0.001}{3}
\resultdef{flow/bird_C_bases-L1cg10-nb64}{mid_psnr}{30.99}{0.05}{3}
\resultdef{flow/bird_C_bases-L1cg10-nb64}{mid_ssim}{0.891}{0.000}{3}
\resultdef{flow/bird_C_bases-L1cg10-nb64}{n_dynamic}{28227}{2324}{3}
\resultdef{flow/bird_C_bases-L1cg10-nb64}{n_static}{71776}{9201}{3}
\resultdef{flow/bird_C_bases-L1cg10-nb64}{psnr}{32.02}{0.02}{3}
\resultdef{flow/bird_C_bases-L1cg10-nb64}{ssim}{0.895}{0.000}{3}
\resultdef{flow/bird_C_bases-L1cg10-nb64}{tides_auc_g2s}{0.607}{0.000}{3}
\resultdef{flow/bird_C_bases-L1cg10-nb64}{tides_auc_s2g}{0.928}{0.002}{3}
\resultdef{flow/bird_C_bases-L1cg10-nb64}{tides_f1}{0.659}{0.001}{3}
\resultdef{flow/bird_C_bases-L1cg10-nb64}{tides_f1_off}{0.636}{0.000}{3}
\resultdef{flow/bird_C_bases-L1cg10-nb64}{tides_f1_on}{0.682}{0.001}{3}
\resultdef{flow/bird_C_bases-L1cg10-nb64}{tides_lnn}{0.313}{0.001}{3}
\resultdef{flow/bird_C_bases-L1cg10-nb64}{tides_ratio}{0.49}{0.01}{3}
\resultdef{flow/bird_C_bases-L1cg10-nb64}{train_minutes}{40}{1}{3}
\resultdef{flow/bird_C_bases-L1cg10-nb64T05}{iter_ms_p50}{93}{}{1}
\resultdef{flow/bird_C_bases-L1cg10-nb64T05}{iter_ms_p95}{108}{}{1}
\resultdef{flow/bird_C_bases-L1cg10-nb64T05}{lpips}{0.069}{}{1}
\resultdef{flow/bird_C_bases-L1cg10-nb64T05}{mask_lpips}{0.147}{}{1}
\resultdef{flow/bird_C_bases-L1cg10-nb64T05}{mask_psnr}{25.42}{}{1}
\resultdef{flow/bird_C_bases-L1cg10-nb64T05}{mask_ssim}{0.743}{}{1}
\resultdef{flow/bird_C_bases-L1cg10-nb64T05}{mid_lpips}{0.079}{}{1}
\resultdef{flow/bird_C_bases-L1cg10-nb64T05}{mid_mask_lpips}{0.177}{}{1}
\resultdef{flow/bird_C_bases-L1cg10-nb64T05}{mid_mask_psnr}{24.02}{}{1}
\resultdef{flow/bird_C_bases-L1cg10-nb64T05}{mid_mask_ssim}{0.723}{}{1}
\resultdef{flow/bird_C_bases-L1cg10-nb64T05}{mid_psnr}{30.87}{}{1}
\resultdef{flow/bird_C_bases-L1cg10-nb64T05}{mid_ssim}{0.891}{}{1}
\resultdef{flow/bird_C_bases-L1cg10-nb64T05}{n_dynamic}{41880}{}{1}
\resultdef{flow/bird_C_bases-L1cg10-nb64T05}{n_static}{56895}{}{1}
\resultdef{flow/bird_C_bases-L1cg10-nb64T05}{psnr}{31.94}{}{1}
\resultdef{flow/bird_C_bases-L1cg10-nb64T05}{ssim}{0.895}{}{1}
\resultdef{flow/bird_C_bases-L1cg10-nb64T05}{tides_auc_g2s}{0.606}{}{1}
\resultdef{flow/bird_C_bases-L1cg10-nb64T05}{tides_auc_s2g}{0.924}{}{1}
\resultdef{flow/bird_C_bases-L1cg10-nb64T05}{tides_f1}{0.655}{}{1}
\resultdef{flow/bird_C_bases-L1cg10-nb64T05}{tides_f1_off}{0.632}{}{1}
\resultdef{flow/bird_C_bases-L1cg10-nb64T05}{tides_f1_on}{0.679}{}{1}
\resultdef{flow/bird_C_bases-L1cg10-nb64T05}{tides_lnn}{0.316}{}{1}
\resultdef{flow/bird_C_bases-L1cg10-nb64T05}{tides_ratio}{0.49}{}{1}
\resultdef{flow/bird_C_bases-L1cg10-nb64T05}{train_minutes}{41}{}{1}
\resultdef{flow/bird_C_bases-L1cg10-nb64est31}{iter_ms_p50}{95}{}{1}
\resultdef{flow/bird_C_bases-L1cg10-nb64est31}{iter_ms_p95}{109}{}{1}
\resultdef{flow/bird_C_bases-L1cg10-nb64est31}{lpips}{0.066}{}{1}
\resultdef{flow/bird_C_bases-L1cg10-nb64est31}{mask_lpips}{0.143}{}{1}
\resultdef{flow/bird_C_bases-L1cg10-nb64est31}{mask_psnr}{25.62}{}{1}
\resultdef{flow/bird_C_bases-L1cg10-nb64est31}{mask_ssim}{0.742}{}{1}
\resultdef{flow/bird_C_bases-L1cg10-nb64est31}{mid_lpips}{0.075}{}{1}
\resultdef{flow/bird_C_bases-L1cg10-nb64est31}{mid_mask_lpips}{0.170}{}{1}
\resultdef{flow/bird_C_bases-L1cg10-nb64est31}{mid_mask_psnr}{24.22}{}{1}
\resultdef{flow/bird_C_bases-L1cg10-nb64est31}{mid_mask_ssim}{0.721}{}{1}
\resultdef{flow/bird_C_bases-L1cg10-nb64est31}{mid_psnr}{30.95}{}{1}
\resultdef{flow/bird_C_bases-L1cg10-nb64est31}{mid_ssim}{0.890}{}{1}
\resultdef{flow/bird_C_bases-L1cg10-nb64est31}{n_dynamic}{34317}{}{1}
\resultdef{flow/bird_C_bases-L1cg10-nb64est31}{n_static}{61743}{}{1}
\resultdef{flow/bird_C_bases-L1cg10-nb64est31}{psnr}{31.97}{}{1}
\resultdef{flow/bird_C_bases-L1cg10-nb64est31}{ssim}{0.894}{}{1}
\resultdef{flow/bird_C_bases-L1cg10-nb64est31}{tides_auc_g2s}{0.614}{}{1}
\resultdef{flow/bird_C_bases-L1cg10-nb64est31}{tides_auc_s2g}{0.932}{}{1}
\resultdef{flow/bird_C_bases-L1cg10-nb64est31}{tides_f1}{0.664}{}{1}
\resultdef{flow/bird_C_bases-L1cg10-nb64est31}{tides_f1_off}{0.641}{}{1}
\resultdef{flow/bird_C_bases-L1cg10-nb64est31}{tides_f1_on}{0.688}{}{1}
\resultdef{flow/bird_C_bases-L1cg10-nb64est31}{tides_lnn}{0.308}{}{1}
\resultdef{flow/bird_C_bases-L1cg10-nb64est31}{tides_ratio}{0.49}{}{1}
\resultdef{flow/bird_C_bases-L1cg10-nb64est31}{train_minutes}{44}{}{1}
\resultdef{flow/bird_C_bases-L1cg10-nb64time1}{iter_ms_p50}{114}{2}{3}
\resultdef{flow/bird_C_bases-L1cg10-nb64time1}{iter_ms_p95}{129}{3}{3}
\resultdef{flow/bird_C_bases-L1cg10-nb64time1}{lpips}{0.068}{0.000}{3}
\resultdef{flow/bird_C_bases-L1cg10-nb64time1}{mask_lpips}{0.145}{0.002}{3}
\resultdef{flow/bird_C_bases-L1cg10-nb64time1}{mask_psnr}{25.55}{0.07}{3}
\resultdef{flow/bird_C_bases-L1cg10-nb64time1}{mask_ssim}{0.738}{0.001}{3}
\resultdef{flow/bird_C_bases-L1cg10-nb64time1}{mid_lpips}{0.077}{0.001}{3}
\resultdef{flow/bird_C_bases-L1cg10-nb64time1}{mid_mask_lpips}{0.172}{0.001}{3}
\resultdef{flow/bird_C_bases-L1cg10-nb64time1}{mid_mask_psnr}{24.20}{0.05}{3}
\resultdef{flow/bird_C_bases-L1cg10-nb64time1}{mid_mask_ssim}{0.716}{0.000}{3}
\resultdef{flow/bird_C_bases-L1cg10-nb64time1}{mid_psnr}{31.11}{0.04}{3}
\resultdef{flow/bird_C_bases-L1cg10-nb64time1}{mid_ssim}{0.890}{0.000}{3}
\resultdef{flow/bird_C_bases-L1cg10-nb64time1}{n_dynamic}{38089}{4830}{3}
\resultdef{flow/bird_C_bases-L1cg10-nb64time1}{n_static}{66402}{3722}{3}
\resultdef{flow/bird_C_bases-L1cg10-nb64time1}{psnr}{32.10}{0.03}{3}
\resultdef{flow/bird_C_bases-L1cg10-nb64time1}{ssim}{0.895}{0.000}{3}
\resultdef{flow/bird_C_bases-L1cg10-nb64time1}{tides_auc_g2s}{0.662}{0.002}{3}
\resultdef{flow/bird_C_bases-L1cg10-nb64time1}{tides_auc_s2g}{0.913}{0.004}{3}
\resultdef{flow/bird_C_bases-L1cg10-nb64time1}{tides_f1}{0.700}{0.002}{3}
\resultdef{flow/bird_C_bases-L1cg10-nb64time1}{tides_f1_off}{0.678}{0.002}{3}
\resultdef{flow/bird_C_bases-L1cg10-nb64time1}{tides_f1_on}{0.723}{0.002}{3}
\resultdef{flow/bird_C_bases-L1cg10-nb64time1}{tides_lnn}{0.296}{0.003}{3}
\resultdef{flow/bird_C_bases-L1cg10-nb64time1}{tides_ratio}{0.64}{0.01}{3}
\resultdef{flow/bird_C_bases-L1cg10-nb64time1}{train_minutes}{50}{1}{3}
\resultdef{flow/bird_C_bases-L1cg10-rig10}{iter_ms_p50}{103}{}{1}
\resultdef{flow/bird_C_bases-L1cg10-rig10}{iter_ms_p95}{119}{}{1}
\resultdef{flow/bird_C_bases-L1cg10-rig10}{lpips}{0.073}{}{1}
\resultdef{flow/bird_C_bases-L1cg10-rig10}{mask_lpips}{0.166}{}{1}
\resultdef{flow/bird_C_bases-L1cg10-rig10}{mask_psnr}{24.65}{}{1}
\resultdef{flow/bird_C_bases-L1cg10-rig10}{mask_ssim}{0.733}{}{1}
\resultdef{flow/bird_C_bases-L1cg10-rig10}{mid_lpips}{0.083}{}{1}
\resultdef{flow/bird_C_bases-L1cg10-rig10}{mid_mask_lpips}{0.194}{}{1}
\resultdef{flow/bird_C_bases-L1cg10-rig10}{mid_mask_psnr}{23.38}{}{1}
\resultdef{flow/bird_C_bases-L1cg10-rig10}{mid_mask_ssim}{0.718}{}{1}
\resultdef{flow/bird_C_bases-L1cg10-rig10}{mid_psnr}{30.49}{}{1}
\resultdef{flow/bird_C_bases-L1cg10-rig10}{mid_ssim}{0.890}{}{1}
\resultdef{flow/bird_C_bases-L1cg10-rig10}{n_dynamic}{44150}{}{1}
\resultdef{flow/bird_C_bases-L1cg10-rig10}{n_static}{91934}{}{1}
\resultdef{flow/bird_C_bases-L1cg10-rig10}{psnr}{31.54}{}{1}
\resultdef{flow/bird_C_bases-L1cg10-rig10}{ssim}{0.894}{}{1}
\resultdef{flow/bird_C_bases-L1cg10-rig10}{tides_auc_g2s}{0.589}{}{1}
\resultdef{flow/bird_C_bases-L1cg10-rig10}{tides_auc_s2g}{0.914}{}{1}
\resultdef{flow/bird_C_bases-L1cg10-rig10}{tides_f1}{0.640}{}{1}
\resultdef{flow/bird_C_bases-L1cg10-rig10}{tides_f1_off}{0.617}{}{1}
\resultdef{flow/bird_C_bases-L1cg10-rig10}{tides_f1_on}{0.663}{}{1}
\resultdef{flow/bird_C_bases-L1cg10-rig10}{tides_lnn}{0.329}{}{1}
\resultdef{flow/bird_C_bases-L1cg10-rig10}{tides_ratio}{0.49}{}{1}
\resultdef{flow/bird_C_bases-L1cg10-rig10}{train_minutes}{46}{}{1}
\resultdef{flow/bird_C_bases-L1cg10-rig100}{iter_ms_p50}{101}{}{1}
\resultdef{flow/bird_C_bases-L1cg10-rig100}{iter_ms_p95}{116}{}{1}
\resultdef{flow/bird_C_bases-L1cg10-rig100}{lpips}{0.077}{}{1}
\resultdef{flow/bird_C_bases-L1cg10-rig100}{mask_lpips}{0.178}{}{1}
\resultdef{flow/bird_C_bases-L1cg10-rig100}{mask_psnr}{24.16}{}{1}
\resultdef{flow/bird_C_bases-L1cg10-rig100}{mask_ssim}{0.729}{}{1}
\resultdef{flow/bird_C_bases-L1cg10-rig100}{mid_lpips}{0.086}{}{1}
\resultdef{flow/bird_C_bases-L1cg10-rig100}{mid_mask_lpips}{0.204}{}{1}
\resultdef{flow/bird_C_bases-L1cg10-rig100}{mid_mask_psnr}{23.04}{}{1}
\resultdef{flow/bird_C_bases-L1cg10-rig100}{mid_mask_ssim}{0.716}{}{1}
\resultdef{flow/bird_C_bases-L1cg10-rig100}{mid_psnr}{30.33}{}{1}
\resultdef{flow/bird_C_bases-L1cg10-rig100}{mid_ssim}{0.890}{}{1}
\resultdef{flow/bird_C_bases-L1cg10-rig100}{n_dynamic}{33631}{}{1}
\resultdef{flow/bird_C_bases-L1cg10-rig100}{n_static}{102047}{}{1}
\resultdef{flow/bird_C_bases-L1cg10-rig100}{psnr}{31.29}{}{1}
\resultdef{flow/bird_C_bases-L1cg10-rig100}{ssim}{0.893}{}{1}
\resultdef{flow/bird_C_bases-L1cg10-rig100}{tides_auc_g2s}{0.571}{}{1}
\resultdef{flow/bird_C_bases-L1cg10-rig100}{tides_auc_s2g}{0.918}{}{1}
\resultdef{flow/bird_C_bases-L1cg10-rig100}{tides_f1}{0.631}{}{1}
\resultdef{flow/bird_C_bases-L1cg10-rig100}{tides_f1_off}{0.608}{}{1}
\resultdef{flow/bird_C_bases-L1cg10-rig100}{tides_f1_on}{0.653}{}{1}
\resultdef{flow/bird_C_bases-L1cg10-rig100}{tides_lnn}{0.336}{}{1}
\resultdef{flow/bird_C_bases-L1cg10-rig100}{tides_ratio}{0.47}{}{1}
\resultdef{flow/bird_C_bases-L1cg10-rig100}{train_minutes}{45}{}{1}
\resultdef{flow/bird_C_bases-L1cg10-rigR10}{iter_ms_p50}{110}{}{1}
\resultdef{flow/bird_C_bases-L1cg10-rigR10}{iter_ms_p95}{126}{}{1}
\resultdef{flow/bird_C_bases-L1cg10-rigR10}{lpips}{0.074}{}{1}
\resultdef{flow/bird_C_bases-L1cg10-rigR10}{mask_lpips}{0.169}{}{1}
\resultdef{flow/bird_C_bases-L1cg10-rigR10}{mask_psnr}{24.36}{}{1}
\resultdef{flow/bird_C_bases-L1cg10-rigR10}{mask_ssim}{0.729}{}{1}
\resultdef{flow/bird_C_bases-L1cg10-rigR10}{mid_lpips}{0.084}{}{1}
\resultdef{flow/bird_C_bases-L1cg10-rigR10}{mid_mask_lpips}{0.197}{}{1}
\resultdef{flow/bird_C_bases-L1cg10-rigR10}{mid_mask_psnr}{23.13}{}{1}
\resultdef{flow/bird_C_bases-L1cg10-rigR10}{mid_mask_ssim}{0.714}{}{1}
\resultdef{flow/bird_C_bases-L1cg10-rigR10}{mid_psnr}{30.39}{}{1}
\resultdef{flow/bird_C_bases-L1cg10-rigR10}{mid_ssim}{0.889}{}{1}
\resultdef{flow/bird_C_bases-L1cg10-rigR10}{n_dynamic}{51600}{}{1}
\resultdef{flow/bird_C_bases-L1cg10-rigR10}{n_static}{89245}{}{1}
\resultdef{flow/bird_C_bases-L1cg10-rigR10}{psnr}{31.39}{}{1}
\resultdef{flow/bird_C_bases-L1cg10-rigR10}{ssim}{0.893}{}{1}
\resultdef{flow/bird_C_bases-L1cg10-rigR10}{tides_auc_g2s}{0.585}{}{1}
\resultdef{flow/bird_C_bases-L1cg10-rigR10}{tides_auc_s2g}{0.910}{}{1}
\resultdef{flow/bird_C_bases-L1cg10-rigR10}{tides_f1}{0.636}{}{1}
\resultdef{flow/bird_C_bases-L1cg10-rigR10}{tides_f1_off}{0.615}{}{1}
\resultdef{flow/bird_C_bases-L1cg10-rigR10}{tides_f1_on}{0.657}{}{1}
\resultdef{flow/bird_C_bases-L1cg10-rigR10}{tides_lnn}{0.333}{}{1}
\resultdef{flow/bird_C_bases-L1cg10-rigR10}{tides_ratio}{0.49}{}{1}
\resultdef{flow/bird_C_bases-L1cg10-rigR10}{train_minutes}{49}{}{1}
\resultdef{flow/bird_C_bases-L1cg10-rt25}{iter_ms_p50}{121}{2}{3}
\resultdef{flow/bird_C_bases-L1cg10-rt25}{iter_ms_p95}{140}{2}{3}
\resultdef{flow/bird_C_bases-L1cg10-rt25}{lpips}{0.068}{0.001}{3}
\resultdef{flow/bird_C_bases-L1cg10-rt25}{mask_lpips}{0.147}{0.002}{3}
\resultdef{flow/bird_C_bases-L1cg10-rt25}{mask_psnr}{25.36}{0.09}{3}
\resultdef{flow/bird_C_bases-L1cg10-rt25}{mask_ssim}{0.741}{0.001}{3}
\resultdef{flow/bird_C_bases-L1cg10-rt25}{mid_lpips}{0.078}{0.000}{3}
\resultdef{flow/bird_C_bases-L1cg10-rt25}{mid_mask_lpips}{0.176}{0.002}{3}
\resultdef{flow/bird_C_bases-L1cg10-rt25}{mid_mask_psnr}{24.04}{0.12}{3}
\resultdef{flow/bird_C_bases-L1cg10-rt25}{mid_mask_ssim}{0.722}{0.000}{3}
\resultdef{flow/bird_C_bases-L1cg10-rt25}{mid_psnr}{30.96}{0.13}{3}
\resultdef{flow/bird_C_bases-L1cg10-rt25}{mid_ssim}{0.891}{0.000}{3}
\resultdef{flow/bird_C_bases-L1cg10-rt25}{n_dynamic}{37760}{2719}{3}
\resultdef{flow/bird_C_bases-L1cg10-rt25}{n_static}{70037}{5354}{3}
\resultdef{flow/bird_C_bases-L1cg10-rt25}{psnr}{31.98}{0.08}{3}
\resultdef{flow/bird_C_bases-L1cg10-rt25}{ssim}{0.895}{0.000}{3}
\resultdef{flow/bird_C_bases-L1cg10-rt25}{tides_auc_g2s}{0.608}{0.004}{3}
\resultdef{flow/bird_C_bases-L1cg10-rt25}{tides_auc_s2g}{0.930}{0.003}{3}
\resultdef{flow/bird_C_bases-L1cg10-rt25}{tides_f1}{0.661}{0.004}{3}
\resultdef{flow/bird_C_bases-L1cg10-rt25}{tides_f1_off}{0.639}{0.005}{3}
\resultdef{flow/bird_C_bases-L1cg10-rt25}{tides_f1_on}{0.682}{0.004}{3}
\resultdef{flow/bird_C_bases-L1cg10-rt25}{tides_lnn}{0.311}{0.004}{3}
\resultdef{flow/bird_C_bases-L1cg10-rt25}{tides_ratio}{0.50}{0.01}{3}
\resultdef{flow/bird_C_bases-L1cg10-rt25}{train_minutes}{53}{1}{3}
\resultdef{flow/bird_C_bases-L1cg10-rt5}{iter_ms_p50}{124}{}{1}
\resultdef{flow/bird_C_bases-L1cg10-rt5}{iter_ms_p95}{145}{}{1}
\resultdef{flow/bird_C_bases-L1cg10-rt5}{lpips}{0.071}{}{1}
\resultdef{flow/bird_C_bases-L1cg10-rt5}{mask_lpips}{0.153}{}{1}
\resultdef{flow/bird_C_bases-L1cg10-rt5}{mask_psnr}{25.31}{}{1}
\resultdef{flow/bird_C_bases-L1cg10-rt5}{mask_ssim}{0.740}{}{1}
\resultdef{flow/bird_C_bases-L1cg10-rt5}{mid_lpips}{0.080}{}{1}
\resultdef{flow/bird_C_bases-L1cg10-rt5}{mid_mask_lpips}{0.179}{}{1}
\resultdef{flow/bird_C_bases-L1cg10-rt5}{mid_mask_psnr}{23.99}{}{1}
\resultdef{flow/bird_C_bases-L1cg10-rt5}{mid_mask_ssim}{0.723}{}{1}
\resultdef{flow/bird_C_bases-L1cg10-rt5}{mid_psnr}{30.87}{}{1}
\resultdef{flow/bird_C_bases-L1cg10-rt5}{mid_ssim}{0.891}{}{1}
\resultdef{flow/bird_C_bases-L1cg10-rt5}{n_dynamic}{40513}{}{1}
\resultdef{flow/bird_C_bases-L1cg10-rt5}{n_static}{68357}{}{1}
\resultdef{flow/bird_C_bases-L1cg10-rt5}{psnr}{31.92}{}{1}
\resultdef{flow/bird_C_bases-L1cg10-rt5}{ssim}{0.894}{}{1}
\resultdef{flow/bird_C_bases-L1cg10-rt5}{tides_auc_g2s}{0.608}{}{1}
\resultdef{flow/bird_C_bases-L1cg10-rt5}{tides_auc_s2g}{0.919}{}{1}
\resultdef{flow/bird_C_bases-L1cg10-rt5}{tides_f1}{0.656}{}{1}
\resultdef{flow/bird_C_bases-L1cg10-rt5}{tides_f1_off}{0.633}{}{1}
\resultdef{flow/bird_C_bases-L1cg10-rt5}{tides_f1_on}{0.679}{}{1}
\resultdef{flow/bird_C_bases-L1cg10-rt5}{tides_lnn}{0.318}{}{1}
\resultdef{flow/bird_C_bases-L1cg10-rt5}{tides_ratio}{0.50}{}{1}
\resultdef{flow/bird_C_bases-L1cg10-rt5}{train_minutes}{55}{}{1}
\resultdef{flow/bird_C_bases-L1cg10-sm1e1}{iter_ms_p50}{91}{}{1}
\resultdef{flow/bird_C_bases-L1cg10-sm1e1}{iter_ms_p95}{105}{}{1}
\resultdef{flow/bird_C_bases-L1cg10-sm1e1}{lpips}{0.069}{}{1}
\resultdef{flow/bird_C_bases-L1cg10-sm1e1}{mask_lpips}{0.150}{}{1}
\resultdef{flow/bird_C_bases-L1cg10-sm1e1}{mask_psnr}{25.37}{}{1}
\resultdef{flow/bird_C_bases-L1cg10-sm1e1}{mask_ssim}{0.742}{}{1}
\resultdef{flow/bird_C_bases-L1cg10-sm1e1}{mid_lpips}{0.078}{}{1}
\resultdef{flow/bird_C_bases-L1cg10-sm1e1}{mid_mask_lpips}{0.177}{}{1}
\resultdef{flow/bird_C_bases-L1cg10-sm1e1}{mid_mask_psnr}{23.94}{}{1}
\resultdef{flow/bird_C_bases-L1cg10-sm1e1}{mid_mask_ssim}{0.722}{}{1}
\resultdef{flow/bird_C_bases-L1cg10-sm1e1}{mid_psnr}{30.93}{}{1}
\resultdef{flow/bird_C_bases-L1cg10-sm1e1}{mid_ssim}{0.891}{}{1}
\resultdef{flow/bird_C_bases-L1cg10-sm1e1}{n_dynamic}{36983}{}{1}
\resultdef{flow/bird_C_bases-L1cg10-sm1e1}{n_static}{65982}{}{1}
\resultdef{flow/bird_C_bases-L1cg10-sm1e1}{psnr}{32.03}{}{1}
\resultdef{flow/bird_C_bases-L1cg10-sm1e1}{ssim}{0.895}{}{1}
\resultdef{flow/bird_C_bases-L1cg10-sm1e1}{tides_auc_g2s}{0.603}{}{1}
\resultdef{flow/bird_C_bases-L1cg10-sm1e1}{tides_auc_s2g}{0.928}{}{1}
\resultdef{flow/bird_C_bases-L1cg10-sm1e1}{tides_f1}{0.656}{}{1}
\resultdef{flow/bird_C_bases-L1cg10-sm1e1}{tides_f1_off}{0.634}{}{1}
\resultdef{flow/bird_C_bases-L1cg10-sm1e1}{tides_f1_on}{0.677}{}{1}
\resultdef{flow/bird_C_bases-L1cg10-sm1e1}{tides_lnn}{0.315}{}{1}
\resultdef{flow/bird_C_bases-L1cg10-sm1e1}{tides_ratio}{0.49}{}{1}
\resultdef{flow/bird_C_bases-L1cg10-sm1e1}{train_minutes}{40}{}{1}
\resultdef{flow/bird_C_bases-L1cg10-sm1e2}{iter_ms_p50}{91}{}{1}
\resultdef{flow/bird_C_bases-L1cg10-sm1e2}{iter_ms_p95}{106}{}{1}
\resultdef{flow/bird_C_bases-L1cg10-sm1e2}{lpips}{0.071}{}{1}
\resultdef{flow/bird_C_bases-L1cg10-sm1e2}{mask_lpips}{0.150}{}{1}
\resultdef{flow/bird_C_bases-L1cg10-sm1e2}{mask_psnr}{25.29}{}{1}
\resultdef{flow/bird_C_bases-L1cg10-sm1e2}{mask_ssim}{0.739}{}{1}
\resultdef{flow/bird_C_bases-L1cg10-sm1e2}{mid_lpips}{0.080}{}{1}
\resultdef{flow/bird_C_bases-L1cg10-sm1e2}{mid_mask_lpips}{0.179}{}{1}
\resultdef{flow/bird_C_bases-L1cg10-sm1e2}{mid_mask_psnr}{23.87}{}{1}
\resultdef{flow/bird_C_bases-L1cg10-sm1e2}{mid_mask_ssim}{0.720}{}{1}
\resultdef{flow/bird_C_bases-L1cg10-sm1e2}{mid_psnr}{30.77}{}{1}
\resultdef{flow/bird_C_bases-L1cg10-sm1e2}{mid_ssim}{0.890}{}{1}
\resultdef{flow/bird_C_bases-L1cg10-sm1e2}{n_dynamic}{29130}{}{1}
\resultdef{flow/bird_C_bases-L1cg10-sm1e2}{n_static}{73059}{}{1}
\resultdef{flow/bird_C_bases-L1cg10-sm1e2}{psnr}{31.86}{}{1}
\resultdef{flow/bird_C_bases-L1cg10-sm1e2}{ssim}{0.894}{}{1}
\resultdef{flow/bird_C_bases-L1cg10-sm1e2}{tides_auc_g2s}{0.602}{}{1}
\resultdef{flow/bird_C_bases-L1cg10-sm1e2}{tides_auc_s2g}{0.922}{}{1}
\resultdef{flow/bird_C_bases-L1cg10-sm1e2}{tides_f1}{0.654}{}{1}
\resultdef{flow/bird_C_bases-L1cg10-sm1e2}{tides_f1_off}{0.631}{}{1}
\resultdef{flow/bird_C_bases-L1cg10-sm1e2}{tides_f1_on}{0.676}{}{1}
\resultdef{flow/bird_C_bases-L1cg10-sm1e2}{tides_lnn}{0.319}{}{1}
\resultdef{flow/bird_C_bases-L1cg10-sm1e2}{tides_ratio}{0.49}{}{1}
\resultdef{flow/bird_C_bases-L1cg10-sm1e2}{train_minutes}{40}{}{1}
\resultdef{flow/bird_C_bases-L1cg10-time1}{iter_ms_p50}{114}{2}{3}
\resultdef{flow/bird_C_bases-L1cg10-time1}{iter_ms_p95}{129}{3}{3}
\resultdef{flow/bird_C_bases-L1cg10-time1}{lpips}{0.070}{0.001}{3}
\resultdef{flow/bird_C_bases-L1cg10-time1}{mask_lpips}{0.151}{0.002}{3}
\resultdef{flow/bird_C_bases-L1cg10-time1}{mask_psnr}{25.28}{0.13}{3}
\resultdef{flow/bird_C_bases-L1cg10-time1}{mask_ssim}{0.735}{0.002}{3}
\resultdef{flow/bird_C_bases-L1cg10-time1}{mid_lpips}{0.079}{0.001}{3}
\resultdef{flow/bird_C_bases-L1cg10-time1}{mid_mask_lpips}{0.177}{0.001}{3}
\resultdef{flow/bird_C_bases-L1cg10-time1}{mid_mask_psnr}{24.04}{0.06}{3}
\resultdef{flow/bird_C_bases-L1cg10-time1}{mid_mask_ssim}{0.715}{0.001}{3}
\resultdef{flow/bird_C_bases-L1cg10-time1}{mid_psnr}{30.99}{0.06}{3}
\resultdef{flow/bird_C_bases-L1cg10-time1}{mid_ssim}{0.890}{0.001}{3}
\resultdef{flow/bird_C_bases-L1cg10-time1}{n_dynamic}{47307}{8098}{3}
\resultdef{flow/bird_C_bases-L1cg10-time1}{n_static}{75625}{2215}{3}
\resultdef{flow/bird_C_bases-L1cg10-time1}{psnr}{31.94}{0.09}{3}
\resultdef{flow/bird_C_bases-L1cg10-time1}{ssim}{0.894}{0.001}{3}
\resultdef{flow/bird_C_bases-L1cg10-time1}{tides_auc_g2s}{0.657}{0.002}{3}
\resultdef{flow/bird_C_bases-L1cg10-time1}{tides_auc_s2g}{0.911}{0.003}{3}
\resultdef{flow/bird_C_bases-L1cg10-time1}{tides_f1}{0.694}{0.002}{3}
\resultdef{flow/bird_C_bases-L1cg10-time1}{tides_f1_off}{0.671}{0.002}{3}
\resultdef{flow/bird_C_bases-L1cg10-time1}{tides_f1_on}{0.718}{0.002}{3}
\resultdef{flow/bird_C_bases-L1cg10-time1}{tides_lnn}{0.300}{0.001}{3}
\resultdef{flow/bird_C_bases-L1cg10-time1}{tides_ratio}{0.64}{0.02}{3}
\resultdef{flow/bird_C_bases-L1cg10-time1}{train_minutes}{50}{1}{3}
\resultdef{flow/bird_C_bases-L1cg10-tr25}{iter_ms_p50}{116}{}{1}
\resultdef{flow/bird_C_bases-L1cg10-tr25}{iter_ms_p95}{134}{}{1}
\resultdef{flow/bird_C_bases-L1cg10-tr25}{lpips}{0.069}{}{1}
\resultdef{flow/bird_C_bases-L1cg10-tr25}{mask_lpips}{0.150}{}{1}
\resultdef{flow/bird_C_bases-L1cg10-tr25}{mask_psnr}{25.37}{}{1}
\resultdef{flow/bird_C_bases-L1cg10-tr25}{mask_ssim}{0.739}{}{1}
\resultdef{flow/bird_C_bases-L1cg10-tr25}{mid_lpips}{0.079}{}{1}
\resultdef{flow/bird_C_bases-L1cg10-tr25}{mid_mask_lpips}{0.182}{}{1}
\resultdef{flow/bird_C_bases-L1cg10-tr25}{mid_mask_psnr}{23.83}{}{1}
\resultdef{flow/bird_C_bases-L1cg10-tr25}{mid_mask_ssim}{0.718}{}{1}
\resultdef{flow/bird_C_bases-L1cg10-tr25}{mid_psnr}{30.85}{}{1}
\resultdef{flow/bird_C_bases-L1cg10-tr25}{mid_ssim}{0.890}{}{1}
\resultdef{flow/bird_C_bases-L1cg10-tr25}{n_dynamic}{31923}{}{1}
\resultdef{flow/bird_C_bases-L1cg10-tr25}{n_static}{67123}{}{1}
\resultdef{flow/bird_C_bases-L1cg10-tr25}{psnr}{32.00}{}{1}
\resultdef{flow/bird_C_bases-L1cg10-tr25}{ssim}{0.895}{}{1}
\resultdef{flow/bird_C_bases-L1cg10-tr25}{tides_auc_g2s}{0.606}{}{1}
\resultdef{flow/bird_C_bases-L1cg10-tr25}{tides_auc_s2g}{0.926}{}{1}
\resultdef{flow/bird_C_bases-L1cg10-tr25}{tides_f1}{0.657}{}{1}
\resultdef{flow/bird_C_bases-L1cg10-tr25}{tides_f1_off}{0.635}{}{1}
\resultdef{flow/bird_C_bases-L1cg10-tr25}{tides_f1_on}{0.679}{}{1}
\resultdef{flow/bird_C_bases-L1cg10-tr25}{tides_lnn}{0.316}{}{1}
\resultdef{flow/bird_C_bases-L1cg10-tr25}{tides_ratio}{0.49}{}{1}
\resultdef{flow/bird_C_bases-L1cg10-tr25}{train_minutes}{51}{}{1}
\resultdef{flow/bird_C_bases-L1cg10-tr5}{iter_ms_p50}{118}{}{1}
\resultdef{flow/bird_C_bases-L1cg10-tr5}{iter_ms_p95}{138}{}{1}
\resultdef{flow/bird_C_bases-L1cg10-tr5}{lpips}{0.071}{}{1}
\resultdef{flow/bird_C_bases-L1cg10-tr5}{mask_lpips}{0.153}{}{1}
\resultdef{flow/bird_C_bases-L1cg10-tr5}{mask_psnr}{25.20}{}{1}
\resultdef{flow/bird_C_bases-L1cg10-tr5}{mask_ssim}{0.738}{}{1}
\resultdef{flow/bird_C_bases-L1cg10-tr5}{mid_lpips}{0.080}{}{1}
\resultdef{flow/bird_C_bases-L1cg10-tr5}{mid_mask_lpips}{0.177}{}{1}
\resultdef{flow/bird_C_bases-L1cg10-tr5}{mid_mask_psnr}{23.90}{}{1}
\resultdef{flow/bird_C_bases-L1cg10-tr5}{mid_mask_ssim}{0.721}{}{1}
\resultdef{flow/bird_C_bases-L1cg10-tr5}{mid_psnr}{30.79}{}{1}
\resultdef{flow/bird_C_bases-L1cg10-tr5}{mid_ssim}{0.891}{}{1}
\resultdef{flow/bird_C_bases-L1cg10-tr5}{n_dynamic}{46210}{}{1}
\resultdef{flow/bird_C_bases-L1cg10-tr5}{n_static}{88291}{}{1}
\resultdef{flow/bird_C_bases-L1cg10-tr5}{psnr}{31.82}{}{1}
\resultdef{flow/bird_C_bases-L1cg10-tr5}{ssim}{0.894}{}{1}
\resultdef{flow/bird_C_bases-L1cg10-tr5}{tides_auc_g2s}{0.604}{}{1}
\resultdef{flow/bird_C_bases-L1cg10-tr5}{tides_auc_s2g}{0.911}{}{1}
\resultdef{flow/bird_C_bases-L1cg10-tr5}{tides_f1}{0.649}{}{1}
\resultdef{flow/bird_C_bases-L1cg10-tr5}{tides_f1_off}{0.626}{}{1}
\resultdef{flow/bird_C_bases-L1cg10-tr5}{tides_f1_on}{0.672}{}{1}
\resultdef{flow/bird_C_bases-L1cg10-tr5}{tides_lnn}{0.324}{}{1}
\resultdef{flow/bird_C_bases-L1cg10-tr5}{tides_ratio}{0.51}{}{1}
\resultdef{flow/bird_C_bases-L1cg10-tr5}{train_minutes}{52}{}{1}
\resultdef{flow/bird_C_bases-L1cg10-tr5rf1}{iter_ms_p50}{135}{}{1}
\resultdef{flow/bird_C_bases-L1cg10-tr5rf1}{iter_ms_p95}{157}{}{1}
\resultdef{flow/bird_C_bases-L1cg10-tr5rf1}{lpips}{0.068}{}{1}
\resultdef{flow/bird_C_bases-L1cg10-tr5rf1}{mask_lpips}{0.148}{}{1}
\resultdef{flow/bird_C_bases-L1cg10-tr5rf1}{mask_psnr}{25.35}{}{1}
\resultdef{flow/bird_C_bases-L1cg10-tr5rf1}{mask_ssim}{0.740}{}{1}
\resultdef{flow/bird_C_bases-L1cg10-tr5rf1}{mid_lpips}{0.079}{}{1}
\resultdef{flow/bird_C_bases-L1cg10-tr5rf1}{mid_mask_lpips}{0.180}{}{1}
\resultdef{flow/bird_C_bases-L1cg10-tr5rf1}{mid_mask_psnr}{23.92}{}{1}
\resultdef{flow/bird_C_bases-L1cg10-tr5rf1}{mid_mask_ssim}{0.718}{}{1}
\resultdef{flow/bird_C_bases-L1cg10-tr5rf1}{mid_psnr}{30.82}{}{1}
\resultdef{flow/bird_C_bases-L1cg10-tr5rf1}{mid_ssim}{0.890}{}{1}
\resultdef{flow/bird_C_bases-L1cg10-tr5rf1}{n_dynamic}{37147}{}{1}
\resultdef{flow/bird_C_bases-L1cg10-tr5rf1}{n_static}{65956}{}{1}
\resultdef{flow/bird_C_bases-L1cg10-tr5rf1}{psnr}{31.99}{}{1}
\resultdef{flow/bird_C_bases-L1cg10-tr5rf1}{ssim}{0.895}{}{1}
\resultdef{flow/bird_C_bases-L1cg10-tr5rf1}{tides_auc_g2s}{0.606}{}{1}
\resultdef{flow/bird_C_bases-L1cg10-tr5rf1}{tides_auc_s2g}{0.922}{}{1}
\resultdef{flow/bird_C_bases-L1cg10-tr5rf1}{tides_f1}{0.656}{}{1}
\resultdef{flow/bird_C_bases-L1cg10-tr5rf1}{tides_f1_off}{0.633}{}{1}
\resultdef{flow/bird_C_bases-L1cg10-tr5rf1}{tides_f1_on}{0.678}{}{1}
\resultdef{flow/bird_C_bases-L1cg10-tr5rf1}{tides_lnn}{0.317}{}{1}
\resultdef{flow/bird_C_bases-L1cg10-tr5rf1}{tides_ratio}{0.50}{}{1}
\resultdef{flow/bird_C_bases-L1cg10-tr5rf1}{train_minutes}{59}{}{1}
\resultdef{flow/bird_C_bases-L1cg10s2-ctrl}{iter_ms_p50}{90}{1}{3}
\resultdef{flow/bird_C_bases-L1cg10s2-ctrl}{iter_ms_p95}{104}{1}{3}
\resultdef{flow/bird_C_bases-L1cg10s2-ctrl}{lpips}{0.068}{0.001}{3}
\resultdef{flow/bird_C_bases-L1cg10s2-ctrl}{mask_lpips}{0.148}{0.002}{3}
\resultdef{flow/bird_C_bases-L1cg10s2-ctrl}{mask_psnr}{25.37}{0.09}{3}
\resultdef{flow/bird_C_bases-L1cg10s2-ctrl}{mask_ssim}{0.741}{0.000}{3}
\resultdef{flow/bird_C_bases-L1cg10s2-ctrl}{mid_lpips}{0.077}{0.001}{3}
\resultdef{flow/bird_C_bases-L1cg10s2-ctrl}{mid_mask_lpips}{0.177}{0.003}{3}
\resultdef{flow/bird_C_bases-L1cg10s2-ctrl}{mid_mask_psnr}{24.03}{0.04}{3}
\resultdef{flow/bird_C_bases-L1cg10s2-ctrl}{mid_mask_ssim}{0.721}{0.001}{3}
\resultdef{flow/bird_C_bases-L1cg10s2-ctrl}{mid_psnr}{30.91}{0.08}{3}
\resultdef{flow/bird_C_bases-L1cg10s2-ctrl}{mid_ssim}{0.890}{0.001}{3}
\resultdef{flow/bird_C_bases-L1cg10s2-ctrl}{n_dynamic}{31328}{2314}{3}
\resultdef{flow/bird_C_bases-L1cg10s2-ctrl}{n_static}{70782}{7979}{3}
\resultdef{flow/bird_C_bases-L1cg10s2-ctrl}{psnr}{31.93}{0.06}{3}
\resultdef{flow/bird_C_bases-L1cg10s2-ctrl}{ssim}{0.894}{0.000}{3}
\resultdef{flow/bird_C_bases-L1cg10s2-ctrl}{tides_auc_g2s}{0.607}{0.005}{3}
\resultdef{flow/bird_C_bases-L1cg10s2-ctrl}{tides_auc_s2g}{0.930}{0.001}{3}
\resultdef{flow/bird_C_bases-L1cg10s2-ctrl}{tides_f1}{0.658}{0.004}{3}
\resultdef{flow/bird_C_bases-L1cg10s2-ctrl}{tides_f1_off}{0.636}{0.004}{3}
\resultdef{flow/bird_C_bases-L1cg10s2-ctrl}{tides_f1_on}{0.681}{0.004}{3}
\resultdef{flow/bird_C_bases-L1cg10s2-ctrl}{tides_lnn}{0.312}{0.003}{3}
\resultdef{flow/bird_C_bases-L1cg10s2-ctrl}{tides_ratio}{0.50}{0.01}{3}
\resultdef{flow/bird_C_bases-L1cg10s2-ctrl}{train_minutes}{40}{0}{3}
\resultdef{flow/bird_C_bases-L1cg10s2-evi1}{iter_ms_p50}{92}{}{1}
\resultdef{flow/bird_C_bases-L1cg10s2-evi1}{iter_ms_p95}{107}{}{1}
\resultdef{flow/bird_C_bases-L1cg10s2-evi1}{lpips}{0.070}{}{1}
\resultdef{flow/bird_C_bases-L1cg10s2-evi1}{mask_lpips}{0.151}{}{1}
\resultdef{flow/bird_C_bases-L1cg10s2-evi1}{mask_psnr}{25.41}{}{1}
\resultdef{flow/bird_C_bases-L1cg10s2-evi1}{mask_ssim}{0.740}{}{1}
\resultdef{flow/bird_C_bases-L1cg10s2-evi1}{mid_lpips}{0.078}{}{1}
\resultdef{flow/bird_C_bases-L1cg10s2-evi1}{mid_mask_lpips}{0.177}{}{1}
\resultdef{flow/bird_C_bases-L1cg10s2-evi1}{mid_mask_psnr}{24.00}{}{1}
\resultdef{flow/bird_C_bases-L1cg10s2-evi1}{mid_mask_ssim}{0.720}{}{1}
\resultdef{flow/bird_C_bases-L1cg10s2-evi1}{mid_psnr}{30.85}{}{1}
\resultdef{flow/bird_C_bases-L1cg10s2-evi1}{mid_ssim}{0.890}{}{1}
\resultdef{flow/bird_C_bases-L1cg10s2-evi1}{n_dynamic}{29037}{}{1}
\resultdef{flow/bird_C_bases-L1cg10s2-evi1}{n_static}{72388}{}{1}
\resultdef{flow/bird_C_bases-L1cg10s2-evi1}{psnr}{31.91}{}{1}
\resultdef{flow/bird_C_bases-L1cg10s2-evi1}{ssim}{0.894}{}{1}
\resultdef{flow/bird_C_bases-L1cg10s2-evi1}{tides_auc_g2s}{0.607}{}{1}
\resultdef{flow/bird_C_bases-L1cg10s2-evi1}{tides_auc_s2g}{0.927}{}{1}
\resultdef{flow/bird_C_bases-L1cg10s2-evi1}{tides_f1}{0.657}{}{1}
\resultdef{flow/bird_C_bases-L1cg10s2-evi1}{tides_f1_off}{0.635}{}{1}
\resultdef{flow/bird_C_bases-L1cg10s2-evi1}{tides_f1_on}{0.679}{}{1}
\resultdef{flow/bird_C_bases-L1cg10s2-evi1}{tides_lnn}{0.315}{}{1}
\resultdef{flow/bird_C_bases-L1cg10s2-evi1}{tides_ratio}{0.49}{}{1}
\resultdef{flow/bird_C_bases-L1cg10s2-evi1}{train_minutes}{41}{}{1}
\resultdef{flow/bird_C_bases-L1cg10s2-evi2}{iter_ms_p50}{89}{}{1}
\resultdef{flow/bird_C_bases-L1cg10s2-evi2}{iter_ms_p95}{104}{}{1}
\resultdef{flow/bird_C_bases-L1cg10s2-evi2}{lpips}{0.068}{}{1}
\resultdef{flow/bird_C_bases-L1cg10s2-evi2}{mask_lpips}{0.148}{}{1}
\resultdef{flow/bird_C_bases-L1cg10s2-evi2}{mask_psnr}{25.58}{}{1}
\resultdef{flow/bird_C_bases-L1cg10s2-evi2}{mask_ssim}{0.744}{}{1}
\resultdef{flow/bird_C_bases-L1cg10s2-evi2}{mid_lpips}{0.077}{}{1}
\resultdef{flow/bird_C_bases-L1cg10s2-evi2}{mid_mask_lpips}{0.175}{}{1}
\resultdef{flow/bird_C_bases-L1cg10s2-evi2}{mid_mask_psnr}{24.10}{}{1}
\resultdef{flow/bird_C_bases-L1cg10s2-evi2}{mid_mask_ssim}{0.723}{}{1}
\resultdef{flow/bird_C_bases-L1cg10s2-evi2}{mid_psnr}{30.92}{}{1}
\resultdef{flow/bird_C_bases-L1cg10s2-evi2}{mid_ssim}{0.891}{}{1}
\resultdef{flow/bird_C_bases-L1cg10s2-evi2}{n_dynamic}{27565}{}{1}
\resultdef{flow/bird_C_bases-L1cg10s2-evi2}{n_static}{58778}{}{1}
\resultdef{flow/bird_C_bases-L1cg10s2-evi2}{psnr}{32.00}{}{1}
\resultdef{flow/bird_C_bases-L1cg10s2-evi2}{ssim}{0.895}{}{1}
\resultdef{flow/bird_C_bases-L1cg10s2-evi2}{tides_auc_g2s}{0.609}{}{1}
\resultdef{flow/bird_C_bases-L1cg10s2-evi2}{tides_auc_s2g}{0.932}{}{1}
\resultdef{flow/bird_C_bases-L1cg10s2-evi2}{tides_f1}{0.659}{}{1}
\resultdef{flow/bird_C_bases-L1cg10s2-evi2}{tides_f1_off}{0.637}{}{1}
\resultdef{flow/bird_C_bases-L1cg10s2-evi2}{tides_f1_on}{0.680}{}{1}
\resultdef{flow/bird_C_bases-L1cg10s2-evi2}{tides_lnn}{0.310}{}{1}
\resultdef{flow/bird_C_bases-L1cg10s2-evi2}{tides_ratio}{0.49}{}{1}
\resultdef{flow/bird_C_bases-L1cg10s2-evi2}{train_minutes}{40}{}{1}
\resultdef{flow/bird_C_bases-L1cg10s2-nb128}{iter_ms_p50}{95}{2}{3}
\resultdef{flow/bird_C_bases-L1cg10s2-nb128}{iter_ms_p95}{110}{2}{3}
\resultdef{flow/bird_C_bases-L1cg10s2-nb128}{lpips}{0.067}{0.001}{3}
\resultdef{flow/bird_C_bases-L1cg10s2-nb128}{mask_lpips}{0.141}{0.001}{3}
\resultdef{flow/bird_C_bases-L1cg10s2-nb128}{mask_psnr}{25.68}{0.10}{3}
\resultdef{flow/bird_C_bases-L1cg10s2-nb128}{mask_ssim}{0.746}{0.001}{3}
\resultdef{flow/bird_C_bases-L1cg10s2-nb128}{mid_lpips}{0.075}{0.001}{3}
\resultdef{flow/bird_C_bases-L1cg10s2-nb128}{mid_mask_lpips}{0.166}{0.001}{3}
\resultdef{flow/bird_C_bases-L1cg10s2-nb128}{mid_mask_psnr}{24.34}{0.10}{3}
\resultdef{flow/bird_C_bases-L1cg10s2-nb128}{mid_mask_ssim}{0.727}{0.002}{3}
\resultdef{flow/bird_C_bases-L1cg10s2-nb128}{mid_psnr}{31.08}{0.09}{3}
\resultdef{flow/bird_C_bases-L1cg10s2-nb128}{mid_ssim}{0.891}{0.000}{3}
\resultdef{flow/bird_C_bases-L1cg10s2-nb128}{n_dynamic}{31816}{2447}{3}
\resultdef{flow/bird_C_bases-L1cg10s2-nb128}{n_static}{68844}{2618}{3}
\resultdef{flow/bird_C_bases-L1cg10s2-nb128}{psnr}{32.07}{0.08}{3}
\resultdef{flow/bird_C_bases-L1cg10s2-nb128}{ssim}{0.895}{0.000}{3}
\resultdef{flow/bird_C_bases-L1cg10s2-nb128}{tides_auc_g2s}{0.610}{0.003}{3}
\resultdef{flow/bird_C_bases-L1cg10s2-nb128}{tides_auc_s2g}{0.920}{0.004}{3}
\resultdef{flow/bird_C_bases-L1cg10s2-nb128}{tides_f1}{0.658}{0.005}{3}
\resultdef{flow/bird_C_bases-L1cg10s2-nb128}{tides_f1_off}{0.634}{0.006}{3}
\resultdef{flow/bird_C_bases-L1cg10s2-nb128}{tides_f1_on}{0.682}{0.004}{3}
\resultdef{flow/bird_C_bases-L1cg10s2-nb128}{tides_lnn}{0.315}{0.004}{3}
\resultdef{flow/bird_C_bases-L1cg10s2-nb128}{tides_ratio}{0.50}{0.01}{3}
\resultdef{flow/bird_C_bases-L1cg10s2-nb128}{train_minutes}{42}{1}{3}
\resultdef{flow/bird_C_bases-L1cg10s2-nb128sm1e1}{iter_ms_p50}{94}{2}{3}
\resultdef{flow/bird_C_bases-L1cg10s2-nb128sm1e1}{iter_ms_p95}{109}{3}{3}
\resultdef{flow/bird_C_bases-L1cg10s2-nb128sm1e1}{lpips}{0.066}{0.001}{3}
\resultdef{flow/bird_C_bases-L1cg10s2-nb128sm1e1}{mask_lpips}{0.139}{0.003}{3}
\resultdef{flow/bird_C_bases-L1cg10s2-nb128sm1e1}{mask_psnr}{25.67}{0.10}{3}
\resultdef{flow/bird_C_bases-L1cg10s2-nb128sm1e1}{mask_ssim}{0.745}{0.001}{3}
\resultdef{flow/bird_C_bases-L1cg10s2-nb128sm1e1}{mid_lpips}{0.074}{0.001}{3}
\resultdef{flow/bird_C_bases-L1cg10s2-nb128sm1e1}{mid_mask_lpips}{0.164}{0.003}{3}
\resultdef{flow/bird_C_bases-L1cg10s2-nb128sm1e1}{mid_mask_psnr}{24.38}{0.07}{3}
\resultdef{flow/bird_C_bases-L1cg10s2-nb128sm1e1}{mid_mask_ssim}{0.726}{0.000}{3}
\resultdef{flow/bird_C_bases-L1cg10s2-nb128sm1e1}{mid_psnr}{31.11}{0.06}{3}
\resultdef{flow/bird_C_bases-L1cg10s2-nb128sm1e1}{mid_ssim}{0.892}{0.000}{3}
\resultdef{flow/bird_C_bases-L1cg10s2-nb128sm1e1}{n_dynamic}{34699}{6901}{3}
\resultdef{flow/bird_C_bases-L1cg10s2-nb128sm1e1}{n_static}{68236}{5580}{3}
\resultdef{flow/bird_C_bases-L1cg10s2-nb128sm1e1}{psnr}{32.10}{0.07}{3}
\resultdef{flow/bird_C_bases-L1cg10s2-nb128sm1e1}{ssim}{0.896}{0.000}{3}
\resultdef{flow/bird_C_bases-L1cg10s2-nb128sm1e1}{tides_auc_g2s}{0.611}{0.002}{3}
\resultdef{flow/bird_C_bases-L1cg10s2-nb128sm1e1}{tides_auc_s2g}{0.927}{0.004}{3}
\resultdef{flow/bird_C_bases-L1cg10s2-nb128sm1e1}{tides_f1}{0.662}{0.004}{3}
\resultdef{flow/bird_C_bases-L1cg10s2-nb128sm1e1}{tides_f1_off}{0.640}{0.005}{3}
\resultdef{flow/bird_C_bases-L1cg10s2-nb128sm1e1}{tides_f1_on}{0.684}{0.003}{3}
\resultdef{flow/bird_C_bases-L1cg10s2-nb128sm1e1}{tides_lnn}{0.311}{0.003}{3}
\resultdef{flow/bird_C_bases-L1cg10s2-nb128sm1e1}{tides_ratio}{0.50}{0.00}{3}
\resultdef{flow/bird_C_bases-L1cg10s2-nb128sm1e1}{train_minutes}{42}{1}{3}
\resultdef{flow/bird_C_bases-L1cg10s2-nb64evi2}{iter_ms_p50}{90}{}{1}
\resultdef{flow/bird_C_bases-L1cg10s2-nb64evi2}{iter_ms_p95}{104}{}{1}
\resultdef{flow/bird_C_bases-L1cg10s2-nb64evi2}{lpips}{0.067}{}{1}
\resultdef{flow/bird_C_bases-L1cg10s2-nb64evi2}{mask_lpips}{0.145}{}{1}
\resultdef{flow/bird_C_bases-L1cg10s2-nb64evi2}{mask_psnr}{25.85}{}{1}
\resultdef{flow/bird_C_bases-L1cg10s2-nb64evi2}{mask_ssim}{0.745}{}{1}
\resultdef{flow/bird_C_bases-L1cg10s2-nb64evi2}{mid_lpips}{0.077}{}{1}
\resultdef{flow/bird_C_bases-L1cg10s2-nb64evi2}{mid_mask_lpips}{0.174}{}{1}
\resultdef{flow/bird_C_bases-L1cg10s2-nb64evi2}{mid_mask_psnr}{24.47}{}{1}
\resultdef{flow/bird_C_bases-L1cg10s2-nb64evi2}{mid_mask_ssim}{0.724}{}{1}
\resultdef{flow/bird_C_bases-L1cg10s2-nb64evi2}{mid_psnr}{31.08}{}{1}
\resultdef{flow/bird_C_bases-L1cg10s2-nb64evi2}{mid_ssim}{0.890}{}{1}
\resultdef{flow/bird_C_bases-L1cg10s2-nb64evi2}{n_dynamic}{23983}{}{1}
\resultdef{flow/bird_C_bases-L1cg10s2-nb64evi2}{n_static}{71630}{}{1}
\resultdef{flow/bird_C_bases-L1cg10s2-nb64evi2}{psnr}{32.12}{}{1}
\resultdef{flow/bird_C_bases-L1cg10s2-nb64evi2}{ssim}{0.895}{}{1}
\resultdef{flow/bird_C_bases-L1cg10s2-nb64evi2}{tides_auc_g2s}{0.616}{}{1}
\resultdef{flow/bird_C_bases-L1cg10s2-nb64evi2}{tides_auc_s2g}{0.932}{}{1}
\resultdef{flow/bird_C_bases-L1cg10s2-nb64evi2}{tides_f1}{0.665}{}{1}
\resultdef{flow/bird_C_bases-L1cg10s2-nb64evi2}{tides_f1_off}{0.642}{}{1}
\resultdef{flow/bird_C_bases-L1cg10s2-nb64evi2}{tides_f1_on}{0.689}{}{1}
\resultdef{flow/bird_C_bases-L1cg10s2-nb64evi2}{tides_lnn}{0.308}{}{1}
\resultdef{flow/bird_C_bases-L1cg10s2-nb64evi2}{tides_ratio}{0.49}{}{1}
\resultdef{flow/bird_C_bases-L1cg10s2-nb64evi2}{train_minutes}{40}{}{1}
\resultdef{flow/bird_C_bases-L1cg10s2-sm1e1}{iter_ms_p50}{90}{0}{3}
\resultdef{flow/bird_C_bases-L1cg10s2-sm1e1}{iter_ms_p95}{105}{0}{3}
\resultdef{flow/bird_C_bases-L1cg10s2-sm1e1}{lpips}{0.068}{0.000}{3}
\resultdef{flow/bird_C_bases-L1cg10s2-sm1e1}{mask_lpips}{0.147}{0.000}{3}
\resultdef{flow/bird_C_bases-L1cg10s2-sm1e1}{mask_psnr}{25.39}{0.07}{3}
\resultdef{flow/bird_C_bases-L1cg10s2-sm1e1}{mask_ssim}{0.741}{0.001}{3}
\resultdef{flow/bird_C_bases-L1cg10s2-sm1e1}{mid_lpips}{0.077}{0.000}{3}
\resultdef{flow/bird_C_bases-L1cg10s2-sm1e1}{mid_mask_lpips}{0.176}{0.000}{3}
\resultdef{flow/bird_C_bases-L1cg10s2-sm1e1}{mid_mask_psnr}{24.02}{0.02}{3}
\resultdef{flow/bird_C_bases-L1cg10s2-sm1e1}{mid_mask_ssim}{0.721}{0.000}{3}
\resultdef{flow/bird_C_bases-L1cg10s2-sm1e1}{mid_psnr}{30.96}{0.04}{3}
\resultdef{flow/bird_C_bases-L1cg10s2-sm1e1}{mid_ssim}{0.891}{0.000}{3}
\resultdef{flow/bird_C_bases-L1cg10s2-sm1e1}{n_dynamic}{35170}{7007}{3}
\resultdef{flow/bird_C_bases-L1cg10s2-sm1e1}{n_static}{67715}{9254}{3}
\resultdef{flow/bird_C_bases-L1cg10s2-sm1e1}{psnr}{32.03}{0.05}{3}
\resultdef{flow/bird_C_bases-L1cg10s2-sm1e1}{ssim}{0.895}{0.000}{3}
\resultdef{flow/bird_C_bases-L1cg10s2-sm1e1}{tides_auc_g2s}{0.608}{0.003}{3}
\resultdef{flow/bird_C_bases-L1cg10s2-sm1e1}{tides_auc_s2g}{0.929}{0.003}{3}
\resultdef{flow/bird_C_bases-L1cg10s2-sm1e1}{tides_f1}{0.661}{0.002}{3}
\resultdef{flow/bird_C_bases-L1cg10s2-sm1e1}{tides_f1_off}{0.639}{0.002}{3}
\resultdef{flow/bird_C_bases-L1cg10s2-sm1e1}{tides_f1_on}{0.683}{0.002}{3}
\resultdef{flow/bird_C_bases-L1cg10s2-sm1e1}{tides_lnn}{0.312}{0.003}{3}
\resultdef{flow/bird_C_bases-L1cg10s2-sm1e1}{tides_ratio}{0.50}{0.00}{3}
\resultdef{flow/bird_C_bases-L1cg10s2-sm1e1}{train_minutes}{40}{0}{3}
\resultdef{flow/bird_C_bases-L1cg10s3-cmax}{iter_ms_p50}{95}{2}{3}
\resultdef{flow/bird_C_bases-L1cg10s3-cmax}{iter_ms_p95}{134}{3}{3}
\resultdef{flow/bird_C_bases-L1cg10s3-cmax}{lpips}{0.070}{0.002}{3}
\resultdef{flow/bird_C_bases-L1cg10s3-cmax}{mask_lpips}{0.153}{0.003}{3}
\resultdef{flow/bird_C_bases-L1cg10s3-cmax}{mask_psnr}{25.20}{0.07}{3}
\resultdef{flow/bird_C_bases-L1cg10s3-cmax}{mask_ssim}{0.739}{0.001}{3}
\resultdef{flow/bird_C_bases-L1cg10s3-cmax}{mid_lpips}{0.079}{0.001}{3}
\resultdef{flow/bird_C_bases-L1cg10s3-cmax}{mid_mask_lpips}{0.178}{0.000}{3}
\resultdef{flow/bird_C_bases-L1cg10s3-cmax}{mid_mask_psnr}{23.98}{0.02}{3}
\resultdef{flow/bird_C_bases-L1cg10s3-cmax}{mid_mask_ssim}{0.722}{0.002}{3}
\resultdef{flow/bird_C_bases-L1cg10s3-cmax}{mid_psnr}{30.89}{0.04}{3}
\resultdef{flow/bird_C_bases-L1cg10s3-cmax}{mid_ssim}{0.891}{0.000}{3}
\resultdef{flow/bird_C_bases-L1cg10s3-cmax}{n_dynamic}{37378}{5834}{3}
\resultdef{flow/bird_C_bases-L1cg10s3-cmax}{n_static}{82454}{17609}{3}
\resultdef{flow/bird_C_bases-L1cg10s3-cmax}{psnr}{31.84}{0.08}{3}
\resultdef{flow/bird_C_bases-L1cg10s3-cmax}{ssim}{0.895}{0.000}{3}
\resultdef{flow/bird_C_bases-L1cg10s3-cmax}{tides_auc_g2s}{0.606}{0.003}{3}
\resultdef{flow/bird_C_bases-L1cg10s3-cmax}{tides_auc_s2g}{0.924}{0.005}{3}
\resultdef{flow/bird_C_bases-L1cg10s3-cmax}{tides_f1}{0.656}{0.004}{3}
\resultdef{flow/bird_C_bases-L1cg10s3-cmax}{tides_f1_off}{0.633}{0.004}{3}
\resultdef{flow/bird_C_bases-L1cg10s3-cmax}{tides_f1_on}{0.679}{0.005}{3}
\resultdef{flow/bird_C_bases-L1cg10s3-cmax}{tides_lnn}{0.315}{0.004}{3}
\resultdef{flow/bird_C_bases-L1cg10s3-cmax}{tides_ratio}{0.51}{0.01}{3}
\resultdef{flow/bird_C_bases-L1cg10s3-cmax}{train_minutes}{44}{1}{3}
\resultdef{flow/bird_C_bases-L1cg10s3-cmax02}{iter_ms_p50}{94}{}{1}
\resultdef{flow/bird_C_bases-L1cg10s3-cmax02}{iter_ms_p95}{132}{}{1}
\resultdef{flow/bird_C_bases-L1cg10s3-cmax02}{lpips}{0.071}{}{1}
\resultdef{flow/bird_C_bases-L1cg10s3-cmax02}{mask_lpips}{0.157}{}{1}
\resultdef{flow/bird_C_bases-L1cg10s3-cmax02}{mask_psnr}{25.05}{}{1}
\resultdef{flow/bird_C_bases-L1cg10s3-cmax02}{mask_ssim}{0.738}{}{1}
\resultdef{flow/bird_C_bases-L1cg10s3-cmax02}{mid_lpips}{0.079}{}{1}
\resultdef{flow/bird_C_bases-L1cg10s3-cmax02}{mid_mask_lpips}{0.182}{}{1}
\resultdef{flow/bird_C_bases-L1cg10s3-cmax02}{mid_mask_psnr}{23.81}{}{1}
\resultdef{flow/bird_C_bases-L1cg10s3-cmax02}{mid_mask_ssim}{0.720}{}{1}
\resultdef{flow/bird_C_bases-L1cg10s3-cmax02}{mid_psnr}{30.85}{}{1}
\resultdef{flow/bird_C_bases-L1cg10s3-cmax02}{mid_ssim}{0.891}{}{1}
\resultdef{flow/bird_C_bases-L1cg10s3-cmax02}{n_dynamic}{47416}{}{1}
\resultdef{flow/bird_C_bases-L1cg10s3-cmax02}{n_static}{65747}{}{1}
\resultdef{flow/bird_C_bases-L1cg10s3-cmax02}{psnr}{31.76}{}{1}
\resultdef{flow/bird_C_bases-L1cg10s3-cmax02}{ssim}{0.894}{}{1}
\resultdef{flow/bird_C_bases-L1cg10s3-cmax02}{tides_auc_g2s}{0.605}{}{1}
\resultdef{flow/bird_C_bases-L1cg10s3-cmax02}{tides_auc_s2g}{0.921}{}{1}
\resultdef{flow/bird_C_bases-L1cg10s3-cmax02}{tides_f1}{0.653}{}{1}
\resultdef{flow/bird_C_bases-L1cg10s3-cmax02}{tides_f1_off}{0.632}{}{1}
\resultdef{flow/bird_C_bases-L1cg10s3-cmax02}{tides_f1_on}{0.675}{}{1}
\resultdef{flow/bird_C_bases-L1cg10s3-cmax02}{tides_lnn}{0.318}{}{1}
\resultdef{flow/bird_C_bases-L1cg10s3-cmax02}{tides_ratio}{0.52}{}{1}
\resultdef{flow/bird_C_bases-L1cg10s3-cmax02}{train_minutes}{44}{}{1}
\resultdef{flow/bird_C_bases-L1cg10s3-ctrl}{iter_ms_p50}{92}{0}{3}
\resultdef{flow/bird_C_bases-L1cg10s3-ctrl}{iter_ms_p95}{107}{1}{3}
\resultdef{flow/bird_C_bases-L1cg10s3-ctrl}{lpips}{0.069}{0.002}{3}
\resultdef{flow/bird_C_bases-L1cg10s3-ctrl}{mask_lpips}{0.150}{0.005}{3}
\resultdef{flow/bird_C_bases-L1cg10s3-ctrl}{mask_psnr}{25.27}{0.16}{3}
\resultdef{flow/bird_C_bases-L1cg10s3-ctrl}{mask_ssim}{0.741}{0.001}{3}
\resultdef{flow/bird_C_bases-L1cg10s3-ctrl}{mid_lpips}{0.078}{0.002}{3}
\resultdef{flow/bird_C_bases-L1cg10s3-ctrl}{mid_mask_lpips}{0.177}{0.002}{3}
\resultdef{flow/bird_C_bases-L1cg10s3-ctrl}{mid_mask_psnr}{23.92}{0.06}{3}
\resultdef{flow/bird_C_bases-L1cg10s3-ctrl}{mid_mask_ssim}{0.722}{0.002}{3}
\resultdef{flow/bird_C_bases-L1cg10s3-ctrl}{mid_psnr}{30.85}{0.04}{3}
\resultdef{flow/bird_C_bases-L1cg10s3-ctrl}{mid_ssim}{0.891}{0.000}{3}
\resultdef{flow/bird_C_bases-L1cg10s3-ctrl}{n_dynamic}{35356}{6311}{3}
\resultdef{flow/bird_C_bases-L1cg10s3-ctrl}{n_static}{73206}{11798}{3}
\resultdef{flow/bird_C_bases-L1cg10s3-ctrl}{psnr}{31.87}{0.14}{3}
\resultdef{flow/bird_C_bases-L1cg10s3-ctrl}{ssim}{0.895}{0.000}{3}
\resultdef{flow/bird_C_bases-L1cg10s3-ctrl}{tides_auc_g2s}{0.604}{0.004}{3}
\resultdef{flow/bird_C_bases-L1cg10s3-ctrl}{tides_auc_s2g}{0.924}{0.005}{3}
\resultdef{flow/bird_C_bases-L1cg10s3-ctrl}{tides_f1}{0.654}{0.005}{3}
\resultdef{flow/bird_C_bases-L1cg10s3-ctrl}{tides_f1_off}{0.631}{0.005}{3}
\resultdef{flow/bird_C_bases-L1cg10s3-ctrl}{tides_f1_on}{0.676}{0.005}{3}
\resultdef{flow/bird_C_bases-L1cg10s3-ctrl}{tides_lnn}{0.317}{0.005}{3}
\resultdef{flow/bird_C_bases-L1cg10s3-ctrl}{tides_ratio}{0.50}{0.01}{3}
\resultdef{flow/bird_C_bases-L1cg10s3-ctrl}{train_minutes}{41}{0}{3}
\resultdef{flow/bird_C_bases-L1cg10s3-nb128sm1cmax}{iter_ms_p50}{96}{0}{3}
\resultdef{flow/bird_C_bases-L1cg10s3-nb128sm1cmax}{iter_ms_p95}{134}{1}{3}
\resultdef{flow/bird_C_bases-L1cg10s3-nb128sm1cmax}{lpips}{0.065}{0.000}{3}
\resultdef{flow/bird_C_bases-L1cg10s3-nb128sm1cmax}{mask_lpips}{0.137}{0.001}{3}
\resultdef{flow/bird_C_bases-L1cg10s3-nb128sm1cmax}{mask_psnr}{25.69}{0.02}{3}
\resultdef{flow/bird_C_bases-L1cg10s3-nb128sm1cmax}{mask_ssim}{0.746}{0.001}{3}
\resultdef{flow/bird_C_bases-L1cg10s3-nb128sm1cmax}{mid_lpips}{0.073}{0.001}{3}
\resultdef{flow/bird_C_bases-L1cg10s3-nb128sm1cmax}{mid_mask_lpips}{0.162}{0.001}{3}
\resultdef{flow/bird_C_bases-L1cg10s3-nb128sm1cmax}{mid_mask_psnr}{24.37}{0.04}{3}
\resultdef{flow/bird_C_bases-L1cg10s3-nb128sm1cmax}{mid_mask_ssim}{0.727}{0.001}{3}
\resultdef{flow/bird_C_bases-L1cg10s3-nb128sm1cmax}{mid_psnr}{31.15}{0.03}{3}
\resultdef{flow/bird_C_bases-L1cg10s3-nb128sm1cmax}{mid_ssim}{0.892}{0.000}{3}
\resultdef{flow/bird_C_bases-L1cg10s3-nb128sm1cmax}{n_dynamic}{36984}{5349}{3}
\resultdef{flow/bird_C_bases-L1cg10s3-nb128sm1cmax}{n_static}{59785}{3020}{3}
\resultdef{flow/bird_C_bases-L1cg10s3-nb128sm1cmax}{psnr}{32.15}{0.03}{3}
\resultdef{flow/bird_C_bases-L1cg10s3-nb128sm1cmax}{ssim}{0.896}{0.000}{3}
\resultdef{flow/bird_C_bases-L1cg10s3-nb128sm1cmax}{tides_auc_g2s}{0.617}{0.002}{3}
\resultdef{flow/bird_C_bases-L1cg10s3-nb128sm1cmax}{tides_auc_s2g}{0.931}{0.003}{3}
\resultdef{flow/bird_C_bases-L1cg10s3-nb128sm1cmax}{tides_f1}{0.668}{0.002}{3}
\resultdef{flow/bird_C_bases-L1cg10s3-nb128sm1cmax}{tides_f1_off}{0.647}{0.001}{3}
\resultdef{flow/bird_C_bases-L1cg10s3-nb128sm1cmax}{tides_f1_on}{0.690}{0.003}{3}
\resultdef{flow/bird_C_bases-L1cg10s3-nb128sm1cmax}{tides_lnn}{0.306}{0.000}{3}
\resultdef{flow/bird_C_bases-L1cg10s3-nb128sm1cmax}{tides_ratio}{0.51}{0.01}{3}
\resultdef{flow/bird_C_bases-L1cg10s3-nb128sm1cmax}{train_minutes}{45}{0}{3}
\resultdef{flow/bird_C_bases-L1cg10s3-nb128sm1evi2}{iter_ms_p50}{94}{0}{3}
\resultdef{flow/bird_C_bases-L1cg10s3-nb128sm1evi2}{iter_ms_p95}{108}{1}{3}
\resultdef{flow/bird_C_bases-L1cg10s3-nb128sm1evi2}{lpips}{0.066}{0.000}{3}
\resultdef{flow/bird_C_bases-L1cg10s3-nb128sm1evi2}{mask_lpips}{0.140}{0.002}{3}
\resultdef{flow/bird_C_bases-L1cg10s3-nb128sm1evi2}{mask_psnr}{25.80}{0.06}{3}
\resultdef{flow/bird_C_bases-L1cg10s3-nb128sm1evi2}{mask_ssim}{0.745}{0.000}{3}
\resultdef{flow/bird_C_bases-L1cg10s3-nb128sm1evi2}{mid_lpips}{0.074}{0.000}{3}
\resultdef{flow/bird_C_bases-L1cg10s3-nb128sm1evi2}{mid_mask_lpips}{0.167}{0.003}{3}
\resultdef{flow/bird_C_bases-L1cg10s3-nb128sm1evi2}{mid_mask_psnr}{24.40}{0.04}{3}
\resultdef{flow/bird_C_bases-L1cg10s3-nb128sm1evi2}{mid_mask_ssim}{0.724}{0.001}{3}
\resultdef{flow/bird_C_bases-L1cg10s3-nb128sm1evi2}{mid_psnr}{31.06}{0.06}{3}
\resultdef{flow/bird_C_bases-L1cg10s3-nb128sm1evi2}{mid_ssim}{0.891}{0.000}{3}
\resultdef{flow/bird_C_bases-L1cg10s3-nb128sm1evi2}{n_dynamic}{32672}{10707}{3}
\resultdef{flow/bird_C_bases-L1cg10s3-nb128sm1evi2}{n_static}{66409}{2844}{3}
\resultdef{flow/bird_C_bases-L1cg10s3-nb128sm1evi2}{psnr}{32.12}{0.05}{3}
\resultdef{flow/bird_C_bases-L1cg10s3-nb128sm1evi2}{ssim}{0.895}{0.000}{3}
\resultdef{flow/bird_C_bases-L1cg10s3-nb128sm1evi2}{tides_auc_g2s}{0.614}{0.003}{3}
\resultdef{flow/bird_C_bases-L1cg10s3-nb128sm1evi2}{tides_auc_s2g}{0.930}{0.002}{3}
\resultdef{flow/bird_C_bases-L1cg10s3-nb128sm1evi2}{tides_f1}{0.663}{0.002}{3}
\resultdef{flow/bird_C_bases-L1cg10s3-nb128sm1evi2}{tides_f1_off}{0.639}{0.002}{3}
\resultdef{flow/bird_C_bases-L1cg10s3-nb128sm1evi2}{tides_f1_on}{0.687}{0.003}{3}
\resultdef{flow/bird_C_bases-L1cg10s3-nb128sm1evi2}{tides_lnn}{0.308}{0.002}{3}
\resultdef{flow/bird_C_bases-L1cg10s3-nb128sm1evi2}{tides_ratio}{0.50}{0.01}{3}
\resultdef{flow/bird_C_bases-L1cg10s3-nb128sm1evi2}{train_minutes}{42}{0}{3}
\resultdef{flow/bird_C_bases-L1cg10s3-nb128sm1tl}{iter_ms_p50}{102}{2}{3}
\resultdef{flow/bird_C_bases-L1cg10s3-nb128sm1tl}{iter_ms_p95}{117}{3}{3}
\resultdef{flow/bird_C_bases-L1cg10s3-nb128sm1tl}{lpips}{0.063}{0.001}{3}
\resultdef{flow/bird_C_bases-L1cg10s3-nb128sm1tl}{mask_lpips}{0.130}{0.003}{3}
\resultdef{flow/bird_C_bases-L1cg10s3-nb128sm1tl}{mask_psnr}{25.99}{0.11}{3}
\resultdef{flow/bird_C_bases-L1cg10s3-nb128sm1tl}{mask_ssim}{0.755}{0.002}{3}
\resultdef{flow/bird_C_bases-L1cg10s3-nb128sm1tl}{mid_lpips}{0.072}{0.002}{3}
\resultdef{flow/bird_C_bases-L1cg10s3-nb128sm1tl}{mid_mask_lpips}{0.156}{0.004}{3}
\resultdef{flow/bird_C_bases-L1cg10s3-nb128sm1tl}{mid_mask_psnr}{24.52}{0.15}{3}
\resultdef{flow/bird_C_bases-L1cg10s3-nb128sm1tl}{mid_mask_ssim}{0.732}{0.003}{3}
\resultdef{flow/bird_C_bases-L1cg10s3-nb128sm1tl}{mid_psnr}{31.18}{0.07}{3}
\resultdef{flow/bird_C_bases-L1cg10s3-nb128sm1tl}{mid_ssim}{0.893}{0.001}{3}
\resultdef{flow/bird_C_bases-L1cg10s3-nb128sm1tl}{n_dynamic}{50302}{9494}{3}
\resultdef{flow/bird_C_bases-L1cg10s3-nb128sm1tl}{n_static}{63931}{7126}{3}
\resultdef{flow/bird_C_bases-L1cg10s3-nb128sm1tl}{psnr}{32.29}{0.06}{3}
\resultdef{flow/bird_C_bases-L1cg10s3-nb128sm1tl}{ssim}{0.898}{0.000}{3}
\resultdef{flow/bird_C_bases-L1cg10s3-nb128sm1tl}{tides_auc_g2s}{0.612}{0.003}{3}
\resultdef{flow/bird_C_bases-L1cg10s3-nb128sm1tl}{tides_auc_s2g}{0.933}{0.002}{3}
\resultdef{flow/bird_C_bases-L1cg10s3-nb128sm1tl}{tides_f1}{0.667}{0.003}{3}
\resultdef{flow/bird_C_bases-L1cg10s3-nb128sm1tl}{tides_f1_off}{0.644}{0.003}{3}
\resultdef{flow/bird_C_bases-L1cg10s3-nb128sm1tl}{tides_f1_on}{0.689}{0.002}{3}
\resultdef{flow/bird_C_bases-L1cg10s3-nb128sm1tl}{tides_lnn}{0.306}{0.002}{3}
\resultdef{flow/bird_C_bases-L1cg10s3-nb128sm1tl}{tides_ratio}{0.50}{0.01}{3}
\resultdef{flow/bird_C_bases-L1cg10s3-nb128sm1tl}{train_minutes}{45}{1}{3}
\resultdef{flow/bird_C_bases-L1cg10s3-nb64evi2}{iter_ms_p50}{92}{0}{3}
\resultdef{flow/bird_C_bases-L1cg10s3-nb64evi2}{iter_ms_p95}{106}{0}{3}
\resultdef{flow/bird_C_bases-L1cg10s3-nb64evi2}{lpips}{0.067}{0.001}{3}
\resultdef{flow/bird_C_bases-L1cg10s3-nb64evi2}{mask_lpips}{0.144}{0.001}{3}
\resultdef{flow/bird_C_bases-L1cg10s3-nb64evi2}{mask_psnr}{25.72}{0.04}{3}
\resultdef{flow/bird_C_bases-L1cg10s3-nb64evi2}{mask_ssim}{0.744}{0.000}{3}
\resultdef{flow/bird_C_bases-L1cg10s3-nb64evi2}{mid_lpips}{0.076}{0.000}{3}
\resultdef{flow/bird_C_bases-L1cg10s3-nb64evi2}{mid_mask_lpips}{0.170}{0.003}{3}
\resultdef{flow/bird_C_bases-L1cg10s3-nb64evi2}{mid_mask_psnr}{24.35}{0.12}{3}
\resultdef{flow/bird_C_bases-L1cg10s3-nb64evi2}{mid_mask_ssim}{0.724}{0.001}{3}
\resultdef{flow/bird_C_bases-L1cg10s3-nb64evi2}{mid_psnr}{31.01}{0.09}{3}
\resultdef{flow/bird_C_bases-L1cg10s3-nb64evi2}{mid_ssim}{0.890}{0.001}{3}
\resultdef{flow/bird_C_bases-L1cg10s3-nb64evi2}{n_dynamic}{30654}{7392}{3}
\resultdef{flow/bird_C_bases-L1cg10s3-nb64evi2}{n_static}{66227}{6657}{3}
\resultdef{flow/bird_C_bases-L1cg10s3-nb64evi2}{psnr}{32.04}{0.08}{3}
\resultdef{flow/bird_C_bases-L1cg10s3-nb64evi2}{ssim}{0.895}{0.001}{3}
\resultdef{flow/bird_C_bases-L1cg10s3-nb64evi2}{tides_auc_g2s}{0.613}{0.005}{3}
\resultdef{flow/bird_C_bases-L1cg10s3-nb64evi2}{tides_auc_s2g}{0.928}{0.003}{3}
\resultdef{flow/bird_C_bases-L1cg10s3-nb64evi2}{tides_f1}{0.661}{0.002}{3}
\resultdef{flow/bird_C_bases-L1cg10s3-nb64evi2}{tides_f1_off}{0.638}{0.002}{3}
\resultdef{flow/bird_C_bases-L1cg10s3-nb64evi2}{tides_f1_on}{0.684}{0.002}{3}
\resultdef{flow/bird_C_bases-L1cg10s3-nb64evi2}{tides_lnn}{0.310}{0.001}{3}
\resultdef{flow/bird_C_bases-L1cg10s3-nb64evi2}{tides_ratio}{0.50}{0.01}{3}
\resultdef{flow/bird_C_bases-L1cg10s3-nb64evi2}{train_minutes}{41}{0}{3}
\resultdef{flow/bird_C_bases-L1cg10s3-nb64sm1tl}{iter_ms_p50}{99}{1}{3}
\resultdef{flow/bird_C_bases-L1cg10s3-nb64sm1tl}{iter_ms_p95}{114}{2}{3}
\resultdef{flow/bird_C_bases-L1cg10s3-nb64sm1tl}{lpips}{0.064}{0.001}{3}
\resultdef{flow/bird_C_bases-L1cg10s3-nb64sm1tl}{mask_lpips}{0.133}{0.003}{3}
\resultdef{flow/bird_C_bases-L1cg10s3-nb64sm1tl}{mask_psnr}{25.91}{0.12}{3}
\resultdef{flow/bird_C_bases-L1cg10s3-nb64sm1tl}{mask_ssim}{0.753}{0.001}{3}
\resultdef{flow/bird_C_bases-L1cg10s3-nb64sm1tl}{mid_lpips}{0.072}{0.002}{3}
\resultdef{flow/bird_C_bases-L1cg10s3-nb64sm1tl}{mid_mask_lpips}{0.158}{0.003}{3}
\resultdef{flow/bird_C_bases-L1cg10s3-nb64sm1tl}{mid_mask_psnr}{24.48}{0.05}{3}
\resultdef{flow/bird_C_bases-L1cg10s3-nb64sm1tl}{mid_mask_ssim}{0.732}{0.000}{3}
\resultdef{flow/bird_C_bases-L1cg10s3-nb64sm1tl}{mid_psnr}{31.17}{0.05}{3}
\resultdef{flow/bird_C_bases-L1cg10s3-nb64sm1tl}{mid_ssim}{0.893}{0.000}{3}
\resultdef{flow/bird_C_bases-L1cg10s3-nb64sm1tl}{n_dynamic}{46292}{10183}{3}
\resultdef{flow/bird_C_bases-L1cg10s3-nb64sm1tl}{n_static}{66392}{7819}{3}
\resultdef{flow/bird_C_bases-L1cg10s3-nb64sm1tl}{psnr}{32.30}{0.07}{3}
\resultdef{flow/bird_C_bases-L1cg10s3-nb64sm1tl}{ssim}{0.897}{0.000}{3}
\resultdef{flow/bird_C_bases-L1cg10s3-nb64sm1tl}{tides_auc_g2s}{0.608}{0.004}{3}
\resultdef{flow/bird_C_bases-L1cg10s3-nb64sm1tl}{tides_auc_s2g}{0.933}{0.004}{3}
\resultdef{flow/bird_C_bases-L1cg10s3-nb64sm1tl}{tides_f1}{0.663}{0.004}{3}
\resultdef{flow/bird_C_bases-L1cg10s3-nb64sm1tl}{tides_f1_off}{0.641}{0.005}{3}
\resultdef{flow/bird_C_bases-L1cg10s3-nb64sm1tl}{tides_f1_on}{0.685}{0.003}{3}
\resultdef{flow/bird_C_bases-L1cg10s3-nb64sm1tl}{tides_lnn}{0.308}{0.003}{3}
\resultdef{flow/bird_C_bases-L1cg10s3-nb64sm1tl}{tides_ratio}{0.50}{0.01}{3}
\resultdef{flow/bird_C_bases-L1cg10s3-nb64sm1tl}{train_minutes}{44}{1}{3}
\resultdef{flow/bird_C_bases-L1cg10s3-tl}{iter_ms_p50}{99}{2}{3}
\resultdef{flow/bird_C_bases-L1cg10s3-tl}{iter_ms_p95}{114}{3}{3}
\resultdef{flow/bird_C_bases-L1cg10s3-tl}{lpips}{0.065}{0.001}{3}
\resultdef{flow/bird_C_bases-L1cg10s3-tl}{mask_lpips}{0.137}{0.003}{3}
\resultdef{flow/bird_C_bases-L1cg10s3-tl}{mask_psnr}{25.85}{0.05}{3}
\resultdef{flow/bird_C_bases-L1cg10s3-tl}{mask_ssim}{0.752}{0.002}{3}
\resultdef{flow/bird_C_bases-L1cg10s3-tl}{mid_lpips}{0.073}{0.001}{3}
\resultdef{flow/bird_C_bases-L1cg10s3-tl}{mid_mask_lpips}{0.161}{0.001}{3}
\resultdef{flow/bird_C_bases-L1cg10s3-tl}{mid_mask_psnr}{24.52}{0.09}{3}
\resultdef{flow/bird_C_bases-L1cg10s3-tl}{mid_mask_ssim}{0.733}{0.003}{3}
\resultdef{flow/bird_C_bases-L1cg10s3-tl}{mid_psnr}{31.19}{0.11}{3}
\resultdef{flow/bird_C_bases-L1cg10s3-tl}{mid_ssim}{0.893}{0.001}{3}
\resultdef{flow/bird_C_bases-L1cg10s3-tl}{n_dynamic}{41410}{4171}{3}
\resultdef{flow/bird_C_bases-L1cg10s3-tl}{n_static}{61093}{10401}{3}
\resultdef{flow/bird_C_bases-L1cg10s3-tl}{psnr}{32.21}{0.07}{3}
\resultdef{flow/bird_C_bases-L1cg10s3-tl}{ssim}{0.897}{0.001}{3}
\resultdef{flow/bird_C_bases-L1cg10s3-tl}{tides_auc_g2s}{0.604}{0.000}{3}
\resultdef{flow/bird_C_bases-L1cg10s3-tl}{tides_auc_s2g}{0.933}{0.005}{3}
\resultdef{flow/bird_C_bases-L1cg10s3-tl}{tides_f1}{0.659}{0.004}{3}
\resultdef{flow/bird_C_bases-L1cg10s3-tl}{tides_f1_off}{0.637}{0.004}{3}
\resultdef{flow/bird_C_bases-L1cg10s3-tl}{tides_f1_on}{0.681}{0.003}{3}
\resultdef{flow/bird_C_bases-L1cg10s3-tl}{tides_lnn}{0.310}{0.003}{3}
\resultdef{flow/bird_C_bases-L1cg10s3-tl}{tides_ratio}{0.50}{0.01}{3}
\resultdef{flow/bird_C_bases-L1cg10s3-tl}{train_minutes}{44}{1}{3}
\resultdef{flow/bird_D_bases-F10-fin}{iter_ms_p50}{92}{3}{3}
\resultdef{flow/bird_D_bases-F10-fin}{iter_ms_p95}{130}{4}{3}
\resultdef{flow/bird_D_bases-F10-fin}{lpips}{0.095}{0.002}{3}
\resultdef{flow/bird_D_bases-F10-fin}{mask_lpips}{0.199}{0.002}{3}
\resultdef{flow/bird_D_bases-F10-fin}{mask_psnr}{23.17}{0.17}{3}
\resultdef{flow/bird_D_bases-F10-fin}{mask_ssim}{0.704}{0.002}{3}
\resultdef{flow/bird_D_bases-F10-fin}{mid_lpips}{0.111}{0.002}{3}
\resultdef{flow/bird_D_bases-F10-fin}{mid_mask_lpips}{0.229}{0.003}{3}
\resultdef{flow/bird_D_bases-F10-fin}{mid_mask_psnr}{22.59}{0.10}{3}
\resultdef{flow/bird_D_bases-F10-fin}{mid_mask_ssim}{0.713}{0.001}{3}
\resultdef{flow/bird_D_bases-F10-fin}{mid_psnr}{28.10}{0.14}{3}
\resultdef{flow/bird_D_bases-F10-fin}{mid_ssim}{0.871}{0.001}{3}
\resultdef{flow/bird_D_bases-F10-fin}{n_dynamic}{67654}{9878}{3}
\resultdef{flow/bird_D_bases-F10-fin}{n_static}{98050}{9738}{3}
\resultdef{flow/bird_D_bases-F10-fin}{psnr}{29.09}{0.19}{3}
\resultdef{flow/bird_D_bases-F10-fin}{ssim}{0.876}{0.001}{3}
\resultdef{flow/bird_D_bases-F10-fin}{train_minutes}{43}{1}{3}
\resultdef{flow/bird_D_bases-F10-fin-tl16}{iter_ms_p50}{96}{1}{3}
\resultdef{flow/bird_D_bases-F10-fin-tl16}{iter_ms_p95}{136}{3}{3}
\resultdef{flow/bird_D_bases-F10-fin-tl16}{lpips}{0.095}{0.003}{3}
\resultdef{flow/bird_D_bases-F10-fin-tl16}{mask_lpips}{0.202}{0.004}{3}
\resultdef{flow/bird_D_bases-F10-fin-tl16}{mask_psnr}{23.11}{0.15}{3}
\resultdef{flow/bird_D_bases-F10-fin-tl16}{mask_ssim}{0.705}{0.002}{3}
\resultdef{flow/bird_D_bases-F10-fin-tl16}{mid_lpips}{0.112}{0.002}{3}
\resultdef{flow/bird_D_bases-F10-fin-tl16}{mid_mask_lpips}{0.232}{0.004}{3}
\resultdef{flow/bird_D_bases-F10-fin-tl16}{mid_mask_psnr}{22.55}{0.07}{3}
\resultdef{flow/bird_D_bases-F10-fin-tl16}{mid_mask_ssim}{0.713}{0.003}{3}
\resultdef{flow/bird_D_bases-F10-fin-tl16}{mid_psnr}{28.02}{0.07}{3}
\resultdef{flow/bird_D_bases-F10-fin-tl16}{mid_ssim}{0.871}{0.001}{3}
\resultdef{flow/bird_D_bases-F10-fin-tl16}{n_dynamic}{71137}{5154}{3}
\resultdef{flow/bird_D_bases-F10-fin-tl16}{n_static}{99351}{10333}{3}
\resultdef{flow/bird_D_bases-F10-fin-tl16}{psnr}{29.03}{0.10}{3}
\resultdef{flow/bird_D_bases-F10-fin-tl16}{ssim}{0.877}{0.001}{3}
\resultdef{flow/bird_D_bases-F10-fin-tl16}{train_minutes}{45}{1}{3}
\resultdef{flow/bird_D_bases-F10-rgb}{iter_ms_p50}{21}{0}{3}
\resultdef{flow/bird_D_bases-F10-rgb}{iter_ms_p95}{24}{0}{3}
\resultdef{flow/bird_D_bases-F10-rgb}{lpips}{0.162}{0.005}{3}
\resultdef{flow/bird_D_bases-F10-rgb}{mask_lpips}{0.287}{0.002}{3}
\resultdef{flow/bird_D_bases-F10-rgb}{mask_psnr}{18.53}{0.12}{3}
\resultdef{flow/bird_D_bases-F10-rgb}{mask_ssim}{0.612}{0.005}{3}
\resultdef{flow/bird_D_bases-F10-rgb}{mid_lpips}{0.209}{0.009}{3}
\resultdef{flow/bird_D_bases-F10-rgb}{mid_mask_lpips}{0.340}{0.003}{3}
\resultdef{flow/bird_D_bases-F10-rgb}{mid_mask_psnr}{17.64}{0.06}{3}
\resultdef{flow/bird_D_bases-F10-rgb}{mid_mask_ssim}{0.614}{0.005}{3}
\resultdef{flow/bird_D_bases-F10-rgb}{mid_psnr}{21.00}{0.39}{3}
\resultdef{flow/bird_D_bases-F10-rgb}{mid_ssim}{0.816}{0.005}{3}
\resultdef{flow/bird_D_bases-F10-rgb}{n_dynamic}{51793}{3867}{3}
\resultdef{flow/bird_D_bases-F10-rgb}{n_static}{116692}{9144}{3}
\resultdef{flow/bird_D_bases-F10-rgb}{psnr}{23.08}{0.23}{3}
\resultdef{flow/bird_D_bases-F10-rgb}{ssim}{0.836}{0.003}{3}
\resultdef{flow/bird_D_bases-F10-rgb}{train_minutes}{10}{0}{3}
\resultdef{flow/excavator_B_bases-F10-fin}{iter_ms_p50}{101}{2}{3}
\resultdef{flow/excavator_B_bases-F10-fin}{iter_ms_p95}{138}{2}{3}
\resultdef{flow/excavator_B_bases-F10-fin}{lpips}{0.079}{0.001}{3}
\resultdef{flow/excavator_B_bases-F10-fin}{mask_lpips}{0.109}{0.001}{3}
\resultdef{flow/excavator_B_bases-F10-fin}{mask_psnr}{28.59}{0.06}{3}
\resultdef{flow/excavator_B_bases-F10-fin}{mask_ssim}{0.841}{0.000}{3}
\resultdef{flow/excavator_B_bases-F10-fin}{mid_lpips}{0.083}{0.001}{3}
\resultdef{flow/excavator_B_bases-F10-fin}{mid_mask_lpips}{0.116}{0.001}{3}
\resultdef{flow/excavator_B_bases-F10-fin}{mid_mask_psnr}{28.06}{0.06}{3}
\resultdef{flow/excavator_B_bases-F10-fin}{mid_mask_ssim}{0.830}{0.001}{3}
\resultdef{flow/excavator_B_bases-F10-fin}{mid_psnr}{32.84}{0.09}{3}
\resultdef{flow/excavator_B_bases-F10-fin}{mid_ssim}{0.923}{0.001}{3}
\resultdef{flow/excavator_B_bases-F10-fin}{n_dynamic}{37155}{3260}{3}
\resultdef{flow/excavator_B_bases-F10-fin}{n_static}{40897}{2227}{3}
\resultdef{flow/excavator_B_bases-F10-fin}{psnr}{33.29}{0.05}{3}
\resultdef{flow/excavator_B_bases-F10-fin}{ssim}{0.927}{0.000}{3}
\resultdef{flow/excavator_B_bases-F10-fin}{train_minutes}{47}{1}{3}
\resultdef{flow/excavator_B_bases-F10-rgb}{iter_ms_p50}{24}{0}{3}
\resultdef{flow/excavator_B_bases-F10-rgb}{iter_ms_p95}{25}{0}{3}
\resultdef{flow/excavator_B_bases-F10-rgb}{lpips}{0.052}{0.002}{3}
\resultdef{flow/excavator_B_bases-F10-rgb}{mask_lpips}{0.066}{0.002}{3}
\resultdef{flow/excavator_B_bases-F10-rgb}{mask_psnr}{27.29}{0.10}{3}
\resultdef{flow/excavator_B_bases-F10-rgb}{mask_ssim}{0.839}{0.002}{3}
\resultdef{flow/excavator_B_bases-F10-rgb}{mid_lpips}{0.057}{0.003}{3}
\resultdef{flow/excavator_B_bases-F10-rgb}{mid_mask_lpips}{0.073}{0.001}{3}
\resultdef{flow/excavator_B_bases-F10-rgb}{mid_mask_psnr}{26.52}{0.09}{3}
\resultdef{flow/excavator_B_bases-F10-rgb}{mid_mask_ssim}{0.830}{0.003}{3}
\resultdef{flow/excavator_B_bases-F10-rgb}{mid_psnr}{31.86}{0.20}{3}
\resultdef{flow/excavator_B_bases-F10-rgb}{mid_ssim}{0.932}{0.001}{3}
\resultdef{flow/excavator_B_bases-F10-rgb}{n_dynamic}{35250}{405}{3}
\resultdef{flow/excavator_B_bases-F10-rgb}{n_static}{39275}{1882}{3}
\resultdef{flow/excavator_B_bases-F10-rgb}{psnr}{32.60}{0.18}{3}
\resultdef{flow/excavator_B_bases-F10-rgb}{ssim}{0.934}{0.001}{3}
\resultdef{flow/excavator_B_bases-F10-rgb}{train_minutes}{11}{0}{3}
\resultdef{flow/excavator_C_bases-F-ctrl}{iter_ms_p50}{75}{8}{3}
\resultdef{flow/excavator_C_bases-F-ctrl}{iter_ms_p95}{81}{9}{3}
\resultdef{flow/excavator_C_bases-F-ctrl}{lpips}{0.093}{0.002}{3}
\resultdef{flow/excavator_C_bases-F-ctrl}{mask_lpips}{0.137}{0.003}{3}
\resultdef{flow/excavator_C_bases-F-ctrl}{mask_psnr}{26.69}{0.14}{3}
\resultdef{flow/excavator_C_bases-F-ctrl}{mask_ssim}{0.796}{0.005}{3}
\resultdef{flow/excavator_C_bases-F-ctrl}{mid_lpips}{0.107}{0.003}{3}
\resultdef{flow/excavator_C_bases-F-ctrl}{mid_mask_lpips}{0.160}{0.005}{3}
\resultdef{flow/excavator_C_bases-F-ctrl}{mid_mask_psnr}{25.38}{0.20}{3}
\resultdef{flow/excavator_C_bases-F-ctrl}{mid_mask_ssim}{0.774}{0.007}{3}
\resultdef{flow/excavator_C_bases-F-ctrl}{mid_psnr}{30.40}{0.18}{3}
\resultdef{flow/excavator_C_bases-F-ctrl}{mid_ssim}{0.905}{0.003}{3}
\resultdef{flow/excavator_C_bases-F-ctrl}{n_dynamic}{39136}{4017}{3}
\resultdef{flow/excavator_C_bases-F-ctrl}{n_static}{39905}{6176}{3}
\resultdef{flow/excavator_C_bases-F-ctrl}{psnr}{31.53}{0.13}{3}
\resultdef{flow/excavator_C_bases-F-ctrl}{ssim}{0.913}{0.002}{3}
\resultdef{flow/excavator_C_bases-F-ctrl}{train_minutes}{33}{4}{3}
\resultdef{flow/excavator_C_bases-F-fin}{iter_ms_p50}{97}{13}{3}
\resultdef{flow/excavator_C_bases-F-fin}{iter_ms_p95}{134}{13}{3}
\resultdef{flow/excavator_C_bases-F-fin}{lpips}{0.087}{0.001}{3}
\resultdef{flow/excavator_C_bases-F-fin}{mask_lpips}{0.123}{0.001}{3}
\resultdef{flow/excavator_C_bases-F-fin}{mask_psnr}{27.41}{0.04}{3}
\resultdef{flow/excavator_C_bases-F-fin}{mask_ssim}{0.812}{0.001}{3}
\resultdef{flow/excavator_C_bases-F-fin}{mid_lpips}{0.099}{0.002}{3}
\resultdef{flow/excavator_C_bases-F-fin}{mid_mask_lpips}{0.141}{0.000}{3}
\resultdef{flow/excavator_C_bases-F-fin}{mid_mask_psnr}{26.39}{0.05}{3}
\resultdef{flow/excavator_C_bases-F-fin}{mid_mask_ssim}{0.792}{0.001}{3}
\resultdef{flow/excavator_C_bases-F-fin}{mid_psnr}{31.20}{0.07}{3}
\resultdef{flow/excavator_C_bases-F-fin}{mid_ssim}{0.910}{0.001}{3}
\resultdef{flow/excavator_C_bases-F-fin}{n_dynamic}{38354}{3276}{3}
\resultdef{flow/excavator_C_bases-F-fin}{n_static}{44384}{2974}{3}
\resultdef{flow/excavator_C_bases-F-fin}{psnr}{32.12}{0.06}{3}
\resultdef{flow/excavator_C_bases-F-fin}{ssim}{0.917}{0.001}{3}
\resultdef{flow/excavator_C_bases-F-fin}{train_minutes}{45}{5}{3}
\resultdef{flow/excavator_C_bases-F10-ctrl}{iter_ms_p50}{84}{2}{3}
\resultdef{flow/excavator_C_bases-F10-ctrl}{iter_ms_p95}{91}{3}{3}
\resultdef{flow/excavator_C_bases-F10-ctrl}{lpips}{0.100}{0.004}{3}
\resultdef{flow/excavator_C_bases-F10-ctrl}{mask_lpips}{0.145}{0.005}{3}
\resultdef{flow/excavator_C_bases-F10-ctrl}{mask_psnr}{25.86}{0.11}{3}
\resultdef{flow/excavator_C_bases-F10-ctrl}{mask_ssim}{0.787}{0.002}{3}
\resultdef{flow/excavator_C_bases-F10-ctrl}{mid_lpips}{0.114}{0.004}{3}
\resultdef{flow/excavator_C_bases-F10-ctrl}{mid_mask_lpips}{0.166}{0.004}{3}
\resultdef{flow/excavator_C_bases-F10-ctrl}{mid_mask_psnr}{24.59}{0.05}{3}
\resultdef{flow/excavator_C_bases-F10-ctrl}{mid_mask_ssim}{0.766}{0.004}{3}
\resultdef{flow/excavator_C_bases-F10-ctrl}{mid_psnr}{29.60}{0.02}{3}
\resultdef{flow/excavator_C_bases-F10-ctrl}{mid_ssim}{0.903}{0.002}{3}
\resultdef{flow/excavator_C_bases-F10-ctrl}{n_dynamic}{32795}{5674}{3}
\resultdef{flow/excavator_C_bases-F10-ctrl}{n_static}{51844}{7242}{3}
\resultdef{flow/excavator_C_bases-F10-ctrl}{psnr}{30.74}{0.15}{3}
\resultdef{flow/excavator_C_bases-F10-ctrl}{ssim}{0.910}{0.002}{3}
\resultdef{flow/excavator_C_bases-F10-ctrl}{train_minutes}{37}{1}{3}
\resultdef{flow/excavator_C_bases-F10-fin}{iter_ms_p50}{101}{0}{3}
\resultdef{flow/excavator_C_bases-F10-fin}{iter_ms_p95}{138}{1}{3}
\resultdef{flow/excavator_C_bases-F10-fin}{lpips}{0.093}{0.002}{3}
\resultdef{flow/excavator_C_bases-F10-fin}{mask_lpips}{0.130}{0.002}{3}
\resultdef{flow/excavator_C_bases-F10-fin}{mask_psnr}{26.58}{0.08}{3}
\resultdef{flow/excavator_C_bases-F10-fin}{mask_ssim}{0.799}{0.001}{3}
\resultdef{flow/excavator_C_bases-F10-fin}{mid_lpips}{0.106}{0.003}{3}
\resultdef{flow/excavator_C_bases-F10-fin}{mid_mask_lpips}{0.152}{0.002}{3}
\resultdef{flow/excavator_C_bases-F10-fin}{mid_mask_psnr}{25.40}{0.10}{3}
\resultdef{flow/excavator_C_bases-F10-fin}{mid_mask_ssim}{0.777}{0.001}{3}
\resultdef{flow/excavator_C_bases-F10-fin}{mid_psnr}{30.41}{0.08}{3}
\resultdef{flow/excavator_C_bases-F10-fin}{mid_ssim}{0.906}{0.002}{3}
\resultdef{flow/excavator_C_bases-F10-fin}{n_dynamic}{34479}{1489}{3}
\resultdef{flow/excavator_C_bases-F10-fin}{n_static}{46560}{2153}{3}
\resultdef{flow/excavator_C_bases-F10-fin}{psnr}{31.43}{0.07}{3}
\resultdef{flow/excavator_C_bases-F10-fin}{ssim}{0.913}{0.001}{3}
\resultdef{flow/excavator_C_bases-F10-fin}{train_minutes}{47}{0}{3}
\resultdef{flow/excavator_C_bases-F10-finNH3}{iter_ms_p50}{124}{6}{3}
\resultdef{flow/excavator_C_bases-F10-finNH3}{iter_ms_p95}{165}{4}{3}
\resultdef{flow/excavator_C_bases-F10-finNH3}{lpips}{0.090}{0.001}{3}
\resultdef{flow/excavator_C_bases-F10-finNH3}{mask_lpips}{0.129}{0.002}{3}
\resultdef{flow/excavator_C_bases-F10-finNH3}{mask_psnr}{26.67}{0.05}{3}
\resultdef{flow/excavator_C_bases-F10-finNH3}{mask_ssim}{0.802}{0.003}{3}
\resultdef{flow/excavator_C_bases-F10-finNH3}{mid_lpips}{0.103}{0.001}{3}
\resultdef{flow/excavator_C_bases-F10-finNH3}{mid_mask_lpips}{0.151}{0.002}{3}
\resultdef{flow/excavator_C_bases-F10-finNH3}{mid_mask_psnr}{25.44}{0.07}{3}
\resultdef{flow/excavator_C_bases-F10-finNH3}{mid_mask_ssim}{0.780}{0.004}{3}
\resultdef{flow/excavator_C_bases-F10-finNH3}{mid_psnr}{30.47}{0.06}{3}
\resultdef{flow/excavator_C_bases-F10-finNH3}{mid_ssim}{0.907}{0.002}{3}
\resultdef{flow/excavator_C_bases-F10-finNH3}{n_dynamic}{34039}{4311}{3}
\resultdef{flow/excavator_C_bases-F10-finNH3}{n_static}{45088}{5937}{3}
\resultdef{flow/excavator_C_bases-F10-finNH3}{psnr}{31.53}{0.05}{3}
\resultdef{flow/excavator_C_bases-F10-finNH3}{ssim}{0.914}{0.001}{3}
\resultdef{flow/excavator_C_bases-F10-finNH3}{train_minutes}{57}{2}{3}
\resultdef{flow/excavator_C_bases-F10-looBASES}{iter_ms_p50}{95}{9}{3}
\resultdef{flow/excavator_C_bases-F10-looBASES}{iter_ms_p95}{132}{9}{3}
\resultdef{flow/excavator_C_bases-F10-looBASES}{lpips}{0.092}{0.001}{3}
\resultdef{flow/excavator_C_bases-F10-looBASES}{mask_lpips}{0.132}{0.000}{3}
\resultdef{flow/excavator_C_bases-F10-looBASES}{mask_psnr}{26.46}{0.07}{3}
\resultdef{flow/excavator_C_bases-F10-looBASES}{mask_ssim}{0.797}{0.002}{3}
\resultdef{flow/excavator_C_bases-F10-looBASES}{mid_lpips}{0.105}{0.001}{3}
\resultdef{flow/excavator_C_bases-F10-looBASES}{mid_mask_lpips}{0.154}{0.000}{3}
\resultdef{flow/excavator_C_bases-F10-looBASES}{mid_mask_psnr}{25.20}{0.07}{3}
\resultdef{flow/excavator_C_bases-F10-looBASES}{mid_mask_ssim}{0.774}{0.004}{3}
\resultdef{flow/excavator_C_bases-F10-looBASES}{mid_psnr}{30.31}{0.04}{3}
\resultdef{flow/excavator_C_bases-F10-looBASES}{mid_ssim}{0.907}{0.002}{3}
\resultdef{flow/excavator_C_bases-F10-looBASES}{n_dynamic}{36322}{5601}{3}
\resultdef{flow/excavator_C_bases-F10-looBASES}{n_static}{44591}{5739}{3}
\resultdef{flow/excavator_C_bases-F10-looBASES}{psnr}{31.38}{0.06}{3}
\resultdef{flow/excavator_C_bases-F10-looBASES}{ssim}{0.914}{0.001}{3}
\resultdef{flow/excavator_C_bases-F10-looBASES}{train_minutes}{44}{4}{3}
\resultdef{flow/excavator_C_bases-F10-looCGRAD}{iter_ms_p50}{95}{11}{3}
\resultdef{flow/excavator_C_bases-F10-looCGRAD}{iter_ms_p95}{132}{12}{3}
\resultdef{flow/excavator_C_bases-F10-looCGRAD}{lpips}{0.097}{0.002}{3}
\resultdef{flow/excavator_C_bases-F10-looCGRAD}{mask_lpips}{0.139}{0.002}{3}
\resultdef{flow/excavator_C_bases-F10-looCGRAD}{mask_psnr}{26.25}{0.12}{3}
\resultdef{flow/excavator_C_bases-F10-looCGRAD}{mask_ssim}{0.792}{0.002}{3}
\resultdef{flow/excavator_C_bases-F10-looCGRAD}{mid_lpips}{0.110}{0.002}{3}
\resultdef{flow/excavator_C_bases-F10-looCGRAD}{mid_mask_lpips}{0.160}{0.001}{3}
\resultdef{flow/excavator_C_bases-F10-looCGRAD}{mid_mask_psnr}{25.13}{0.11}{3}
\resultdef{flow/excavator_C_bases-F10-looCGRAD}{mid_mask_ssim}{0.770}{0.002}{3}
\resultdef{flow/excavator_C_bases-F10-looCGRAD}{mid_psnr}{30.08}{0.11}{3}
\resultdef{flow/excavator_C_bases-F10-looCGRAD}{mid_ssim}{0.903}{0.001}{3}
\resultdef{flow/excavator_C_bases-F10-looCGRAD}{n_dynamic}{38400}{3103}{3}
\resultdef{flow/excavator_C_bases-F10-looCGRAD}{n_static}{48101}{2123}{3}
\resultdef{flow/excavator_C_bases-F10-looCGRAD}{psnr}{31.04}{0.11}{3}
\resultdef{flow/excavator_C_bases-F10-looCGRAD}{ssim}{0.910}{0.001}{3}
\resultdef{flow/excavator_C_bases-F10-looCGRAD}{train_minutes}{44}{5}{3}
\resultdef{flow/excavator_C_bases-F10-looCMAX}{iter_ms_p50}{89}{8}{3}
\resultdef{flow/excavator_C_bases-F10-looCMAX}{iter_ms_p95}{104}{14}{3}
\resultdef{flow/excavator_C_bases-F10-looCMAX}{lpips}{0.091}{0.000}{3}
\resultdef{flow/excavator_C_bases-F10-looCMAX}{mask_lpips}{0.130}{0.001}{3}
\resultdef{flow/excavator_C_bases-F10-looCMAX}{mask_psnr}{26.51}{0.10}{3}
\resultdef{flow/excavator_C_bases-F10-looCMAX}{mask_ssim}{0.797}{0.003}{3}
\resultdef{flow/excavator_C_bases-F10-looCMAX}{mid_lpips}{0.103}{0.001}{3}
\resultdef{flow/excavator_C_bases-F10-looCMAX}{mid_mask_lpips}{0.152}{0.003}{3}
\resultdef{flow/excavator_C_bases-F10-looCMAX}{mid_mask_psnr}{25.41}{0.11}{3}
\resultdef{flow/excavator_C_bases-F10-looCMAX}{mid_mask_ssim}{0.776}{0.005}{3}
\resultdef{flow/excavator_C_bases-F10-looCMAX}{mid_psnr}{30.48}{0.13}{3}
\resultdef{flow/excavator_C_bases-F10-looCMAX}{mid_ssim}{0.907}{0.002}{3}
\resultdef{flow/excavator_C_bases-F10-looCMAX}{n_dynamic}{36415}{7759}{3}
\resultdef{flow/excavator_C_bases-F10-looCMAX}{n_static}{43804}{6041}{3}
\resultdef{flow/excavator_C_bases-F10-looCMAX}{psnr}{31.41}{0.09}{3}
\resultdef{flow/excavator_C_bases-F10-looCMAX}{ssim}{0.913}{0.002}{3}
\resultdef{flow/excavator_C_bases-F10-looCMAX}{train_minutes}{39}{4}{3}
\resultdef{flow/excavator_C_bases-F10-looTL}{iter_ms_p50}{76}{7}{3}
\resultdef{flow/excavator_C_bases-F10-looTL}{iter_ms_p95}{116}{9}{3}
\resultdef{flow/excavator_C_bases-F10-looTL}{lpips}{0.096}{0.002}{3}
\resultdef{flow/excavator_C_bases-F10-looTL}{mask_lpips}{0.138}{0.002}{3}
\resultdef{flow/excavator_C_bases-F10-looTL}{mask_psnr}{26.22}{0.09}{3}
\resultdef{flow/excavator_C_bases-F10-looTL}{mask_ssim}{0.793}{0.003}{3}
\resultdef{flow/excavator_C_bases-F10-looTL}{mid_lpips}{0.109}{0.002}{3}
\resultdef{flow/excavator_C_bases-F10-looTL}{mid_mask_lpips}{0.161}{0.001}{3}
\resultdef{flow/excavator_C_bases-F10-looTL}{mid_mask_psnr}{24.86}{0.09}{3}
\resultdef{flow/excavator_C_bases-F10-looTL}{mid_mask_ssim}{0.769}{0.004}{3}
\resultdef{flow/excavator_C_bases-F10-looTL}{mid_psnr}{29.96}{0.17}{3}
\resultdef{flow/excavator_C_bases-F10-looTL}{mid_ssim}{0.904}{0.000}{3}
\resultdef{flow/excavator_C_bases-F10-looTL}{n_dynamic}{34306}{3896}{3}
\resultdef{flow/excavator_C_bases-F10-looTL}{n_static}{45747}{4264}{3}
\resultdef{flow/excavator_C_bases-F10-looTL}{psnr}{31.13}{0.13}{3}
\resultdef{flow/excavator_C_bases-F10-looTL}{ssim}{0.912}{0.000}{3}
\resultdef{flow/excavator_C_bases-F10-looTL}{train_minutes}{37}{3}{3}
\resultdef{flow/excavator_C_bases-F10-rgb}{iter_ms_p50}{24}{0}{3}
\resultdef{flow/excavator_C_bases-F10-rgb}{iter_ms_p95}{26}{0}{3}
\resultdef{flow/excavator_C_bases-F10-rgb}{lpips}{0.075}{0.008}{3}
\resultdef{flow/excavator_C_bases-F10-rgb}{mask_lpips}{0.107}{0.007}{3}
\resultdef{flow/excavator_C_bases-F10-rgb}{mask_psnr}{22.80}{0.25}{3}
\resultdef{flow/excavator_C_bases-F10-rgb}{mask_ssim}{0.771}{0.004}{3}
\resultdef{flow/excavator_C_bases-F10-rgb}{mid_lpips}{0.093}{0.011}{3}
\resultdef{flow/excavator_C_bases-F10-rgb}{mid_mask_lpips}{0.135}{0.004}{3}
\resultdef{flow/excavator_C_bases-F10-rgb}{mid_mask_psnr}{21.28}{0.26}{3}
\resultdef{flow/excavator_C_bases-F10-rgb}{mid_mask_ssim}{0.749}{0.006}{3}
\resultdef{flow/excavator_C_bases-F10-rgb}{mid_psnr}{26.56}{0.48}{3}
\resultdef{flow/excavator_C_bases-F10-rgb}{mid_ssim}{0.904}{0.004}{3}
\resultdef{flow/excavator_C_bases-F10-rgb}{n_dynamic}{39620}{71}{3}
\resultdef{flow/excavator_C_bases-F10-rgb}{n_static}{44269}{3308}{3}
\resultdef{flow/excavator_C_bases-F10-rgb}{psnr}{28.21}{0.50}{3}
\resultdef{flow/excavator_C_bases-F10-rgb}{ssim}{0.913}{0.003}{3}
\resultdef{flow/excavator_C_bases-F10-rgb}{train_minutes}{12}{0}{3}
\resultdef{flow/excavator_D_bases-F10-fin}{iter_ms_p50}{96}{2}{3}
\resultdef{flow/excavator_D_bases-F10-fin}{iter_ms_p95}{132}{3}{3}
\resultdef{flow/excavator_D_bases-F10-fin}{lpips}{0.120}{0.004}{3}
\resultdef{flow/excavator_D_bases-F10-fin}{mask_lpips}{0.172}{0.002}{3}
\resultdef{flow/excavator_D_bases-F10-fin}{mask_psnr}{23.87}{0.13}{3}
\resultdef{flow/excavator_D_bases-F10-fin}{mask_ssim}{0.754}{0.003}{3}
\resultdef{flow/excavator_D_bases-F10-fin}{mid_lpips}{0.146}{0.008}{3}
\resultdef{flow/excavator_D_bases-F10-fin}{mid_mask_lpips}{0.204}{0.006}{3}
\resultdef{flow/excavator_D_bases-F10-fin}{mid_mask_psnr}{22.63}{0.09}{3}
\resultdef{flow/excavator_D_bases-F10-fin}{mid_mask_ssim}{0.730}{0.003}{3}
\resultdef{flow/excavator_D_bases-F10-fin}{mid_psnr}{27.33}{0.33}{3}
\resultdef{flow/excavator_D_bases-F10-fin}{mid_ssim}{0.885}{0.003}{3}
\resultdef{flow/excavator_D_bases-F10-fin}{n_dynamic}{23106}{4633}{3}
\resultdef{flow/excavator_D_bases-F10-fin}{n_static}{78538}{12201}{3}
\resultdef{flow/excavator_D_bases-F10-fin}{psnr}{28.59}{0.21}{3}
\resultdef{flow/excavator_D_bases-F10-fin}{ssim}{0.896}{0.002}{3}
\resultdef{flow/excavator_D_bases-F10-fin}{train_minutes}{44}{1}{3}
\resultdef{flow/excavator_D_bases-F10-fin-tl16}{iter_ms_p50}{102}{2}{3}
\resultdef{flow/excavator_D_bases-F10-fin-tl16}{iter_ms_p95}{139}{3}{3}
\resultdef{flow/excavator_D_bases-F10-fin-tl16}{lpips}{0.118}{0.003}{3}
\resultdef{flow/excavator_D_bases-F10-fin-tl16}{mask_lpips}{0.170}{0.002}{3}
\resultdef{flow/excavator_D_bases-F10-fin-tl16}{mask_psnr}{23.93}{0.16}{3}
\resultdef{flow/excavator_D_bases-F10-fin-tl16}{mask_ssim}{0.755}{0.002}{3}
\resultdef{flow/excavator_D_bases-F10-fin-tl16}{mid_lpips}{0.146}{0.005}{3}
\resultdef{flow/excavator_D_bases-F10-fin-tl16}{mid_mask_lpips}{0.206}{0.002}{3}
\resultdef{flow/excavator_D_bases-F10-fin-tl16}{mid_mask_psnr}{22.61}{0.16}{3}
\resultdef{flow/excavator_D_bases-F10-fin-tl16}{mid_mask_ssim}{0.731}{0.002}{3}
\resultdef{flow/excavator_D_bases-F10-fin-tl16}{mid_psnr}{27.42}{0.17}{3}
\resultdef{flow/excavator_D_bases-F10-fin-tl16}{mid_ssim}{0.885}{0.001}{3}
\resultdef{flow/excavator_D_bases-F10-fin-tl16}{n_dynamic}{26091}{877}{3}
\resultdef{flow/excavator_D_bases-F10-fin-tl16}{n_static}{69682}{4253}{3}
\resultdef{flow/excavator_D_bases-F10-fin-tl16}{psnr}{28.75}{0.15}{3}
\resultdef{flow/excavator_D_bases-F10-fin-tl16}{ssim}{0.897}{0.001}{3}
\resultdef{flow/excavator_D_bases-F10-fin-tl16}{train_minutes}{47}{1}{3}
\resultdef{flow/excavator_D_bases-F10-rgb}{iter_ms_p50}{22}{0}{3}
\resultdef{flow/excavator_D_bases-F10-rgb}{iter_ms_p95}{23}{0}{3}
\resultdef{flow/excavator_D_bases-F10-rgb}{lpips}{0.169}{0.014}{3}
\resultdef{flow/excavator_D_bases-F10-rgb}{mask_lpips}{0.234}{0.019}{3}
\resultdef{flow/excavator_D_bases-F10-rgb}{mask_psnr}{17.42}{0.51}{3}
\resultdef{flow/excavator_D_bases-F10-rgb}{mask_ssim}{0.659}{0.008}{3}
\resultdef{flow/excavator_D_bases-F10-rgb}{mid_lpips}{0.227}{0.026}{3}
\resultdef{flow/excavator_D_bases-F10-rgb}{mid_mask_lpips}{0.305}{0.040}{3}
\resultdef{flow/excavator_D_bases-F10-rgb}{mid_mask_psnr}{15.48}{0.63}{3}
\resultdef{flow/excavator_D_bases-F10-rgb}{mid_mask_ssim}{0.622}{0.017}{3}
\resultdef{flow/excavator_D_bases-F10-rgb}{mid_psnr}{20.19}{0.56}{3}
\resultdef{flow/excavator_D_bases-F10-rgb}{mid_ssim}{0.837}{0.006}{3}
\resultdef{flow/excavator_D_bases-F10-rgb}{n_dynamic}{21036}{4360}{3}
\resultdef{flow/excavator_D_bases-F10-rgb}{n_static}{63660}{1852}{3}
\resultdef{flow/excavator_D_bases-F10-rgb}{psnr}{22.36}{0.43}{3}
\resultdef{flow/excavator_D_bases-F10-rgb}{ssim}{0.860}{0.004}{3}
\resultdef{flow/excavator_D_bases-F10-rgb}{train_minutes}{10}{0}{3}
\resultdef{flow/jeep_posefix_B_bases-F10-fin}{iter_ms_p50}{86}{1}{3}
\resultdef{flow/jeep_posefix_B_bases-F10-fin}{iter_ms_p95}{122}{1}{3}
\resultdef{flow/jeep_posefix_B_bases-F10-fin}{lpips}{0.049}{0.000}{3}
\resultdef{flow/jeep_posefix_B_bases-F10-fin}{mask_lpips}{0.115}{0.002}{3}
\resultdef{flow/jeep_posefix_B_bases-F10-fin}{mask_psnr}{27.01}{0.02}{3}
\resultdef{flow/jeep_posefix_B_bases-F10-fin}{mask_ssim}{0.783}{0.001}{3}
\resultdef{flow/jeep_posefix_B_bases-F10-fin}{mid_lpips}{0.050}{0.000}{3}
\resultdef{flow/jeep_posefix_B_bases-F10-fin}{mid_mask_lpips}{0.119}{0.002}{3}
\resultdef{flow/jeep_posefix_B_bases-F10-fin}{mid_mask_psnr}{26.73}{0.04}{3}
\resultdef{flow/jeep_posefix_B_bases-F10-fin}{mid_mask_ssim}{0.773}{0.002}{3}
\resultdef{flow/jeep_posefix_B_bases-F10-fin}{mid_psnr}{31.75}{0.06}{3}
\resultdef{flow/jeep_posefix_B_bases-F10-fin}{mid_ssim}{0.892}{0.000}{3}
\resultdef{flow/jeep_posefix_B_bases-F10-fin}{n_dynamic}{28585}{3270}{3}
\resultdef{flow/jeep_posefix_B_bases-F10-fin}{n_static}{50738}{4969}{3}
\resultdef{flow/jeep_posefix_B_bases-F10-fin}{psnr}{32.00}{0.06}{3}
\resultdef{flow/jeep_posefix_B_bases-F10-fin}{ssim}{0.895}{0.000}{3}
\resultdef{flow/jeep_posefix_B_bases-F10-fin}{train_minutes}{40}{0}{3}
\resultdef{flow/jeep_posefix_B_bases-F10-rgb}{iter_ms_p50}{21}{1}{3}
\resultdef{flow/jeep_posefix_B_bases-F10-rgb}{iter_ms_p95}{23}{1}{3}
\resultdef{flow/jeep_posefix_B_bases-F10-rgb}{lpips}{0.038}{0.001}{3}
\resultdef{flow/jeep_posefix_B_bases-F10-rgb}{mask_lpips}{0.067}{0.002}{3}
\resultdef{flow/jeep_posefix_B_bases-F10-rgb}{mask_psnr}{27.43}{0.06}{3}
\resultdef{flow/jeep_posefix_B_bases-F10-rgb}{mask_ssim}{0.807}{0.001}{3}
\resultdef{flow/jeep_posefix_B_bases-F10-rgb}{mid_lpips}{0.039}{0.002}{3}
\resultdef{flow/jeep_posefix_B_bases-F10-rgb}{mid_mask_lpips}{0.073}{0.001}{3}
\resultdef{flow/jeep_posefix_B_bases-F10-rgb}{mid_mask_psnr}{26.98}{0.09}{3}
\resultdef{flow/jeep_posefix_B_bases-F10-rgb}{mid_mask_ssim}{0.797}{0.002}{3}
\resultdef{flow/jeep_posefix_B_bases-F10-rgb}{mid_psnr}{32.01}{0.16}{3}
\resultdef{flow/jeep_posefix_B_bases-F10-rgb}{mid_ssim}{0.900}{0.001}{3}
\resultdef{flow/jeep_posefix_B_bases-F10-rgb}{n_dynamic}{32076}{2141}{3}
\resultdef{flow/jeep_posefix_B_bases-F10-rgb}{n_static}{49740}{3743}{3}
\resultdef{flow/jeep_posefix_B_bases-F10-rgb}{psnr}{32.46}{0.17}{3}
\resultdef{flow/jeep_posefix_B_bases-F10-rgb}{ssim}{0.902}{0.001}{3}
\resultdef{flow/jeep_posefix_B_bases-F10-rgb}{train_minutes}{10}{0}{3}
\resultdef{flow/jeep_posefix_C_bases-F-ctrl}{iter_ms_p50}{81}{0}{3}
\resultdef{flow/jeep_posefix_C_bases-F-ctrl}{iter_ms_p95}{89}{3}{3}
\resultdef{flow/jeep_posefix_C_bases-F-ctrl}{lpips}{0.058}{0.001}{3}
\resultdef{flow/jeep_posefix_C_bases-F-ctrl}{mask_lpips}{0.126}{0.002}{3}
\resultdef{flow/jeep_posefix_C_bases-F-ctrl}{mask_psnr}{25.70}{0.04}{3}
\resultdef{flow/jeep_posefix_C_bases-F-ctrl}{mask_ssim}{0.735}{0.001}{3}
\resultdef{flow/jeep_posefix_C_bases-F-ctrl}{mid_lpips}{0.062}{0.001}{3}
\resultdef{flow/jeep_posefix_C_bases-F-ctrl}{mid_mask_lpips}{0.134}{0.001}{3}
\resultdef{flow/jeep_posefix_C_bases-F-ctrl}{mid_mask_psnr}{25.24}{0.09}{3}
\resultdef{flow/jeep_posefix_C_bases-F-ctrl}{mid_mask_ssim}{0.718}{0.003}{3}
\resultdef{flow/jeep_posefix_C_bases-F-ctrl}{mid_psnr}{30.29}{0.12}{3}
\resultdef{flow/jeep_posefix_C_bases-F-ctrl}{mid_ssim}{0.875}{0.001}{3}
\resultdef{flow/jeep_posefix_C_bases-F-ctrl}{n_dynamic}{21213}{4202}{3}
\resultdef{flow/jeep_posefix_C_bases-F-ctrl}{n_static}{79502}{15232}{3}
\resultdef{flow/jeep_posefix_C_bases-F-ctrl}{psnr}{30.85}{0.08}{3}
\resultdef{flow/jeep_posefix_C_bases-F-ctrl}{ssim}{0.881}{0.001}{3}
\resultdef{flow/jeep_posefix_C_bases-F-ctrl}{train_minutes}{35}{0}{3}
\resultdef{flow/jeep_posefix_C_bases-F-fin}{iter_ms_p50}{87}{0}{3}
\resultdef{flow/jeep_posefix_C_bases-F-fin}{iter_ms_p95}{124}{1}{3}
\resultdef{flow/jeep_posefix_C_bases-F-fin}{lpips}{0.052}{0.001}{3}
\resultdef{flow/jeep_posefix_C_bases-F-fin}{mask_lpips}{0.110}{0.003}{3}
\resultdef{flow/jeep_posefix_C_bases-F-fin}{mask_psnr}{26.11}{0.04}{3}
\resultdef{flow/jeep_posefix_C_bases-F-fin}{mask_ssim}{0.750}{0.001}{3}
\resultdef{flow/jeep_posefix_C_bases-F-fin}{mid_lpips}{0.056}{0.001}{3}
\resultdef{flow/jeep_posefix_C_bases-F-fin}{mid_mask_lpips}{0.116}{0.003}{3}
\resultdef{flow/jeep_posefix_C_bases-F-fin}{mid_mask_psnr}{25.65}{0.05}{3}
\resultdef{flow/jeep_posefix_C_bases-F-fin}{mid_mask_ssim}{0.733}{0.001}{3}
\resultdef{flow/jeep_posefix_C_bases-F-fin}{mid_psnr}{30.46}{0.06}{3}
\resultdef{flow/jeep_posefix_C_bases-F-fin}{mid_ssim}{0.878}{0.001}{3}
\resultdef{flow/jeep_posefix_C_bases-F-fin}{n_dynamic}{21672}{1306}{3}
\resultdef{flow/jeep_posefix_C_bases-F-fin}{n_static}{69671}{3246}{3}
\resultdef{flow/jeep_posefix_C_bases-F-fin}{psnr}{31.03}{0.04}{3}
\resultdef{flow/jeep_posefix_C_bases-F-fin}{ssim}{0.884}{0.000}{3}
\resultdef{flow/jeep_posefix_C_bases-F-fin}{train_minutes}{41}{0}{3}
\resultdef{flow/jeep_posefix_C_bases-F10-ctrl}{iter_ms_p50}{81}{1}{3}
\resultdef{flow/jeep_posefix_C_bases-F10-ctrl}{iter_ms_p95}{87}{1}{3}
\resultdef{flow/jeep_posefix_C_bases-F10-ctrl}{lpips}{0.062}{0.000}{3}
\resultdef{flow/jeep_posefix_C_bases-F10-ctrl}{mask_lpips}{0.150}{0.002}{3}
\resultdef{flow/jeep_posefix_C_bases-F10-ctrl}{mask_psnr}{25.01}{0.03}{3}
\resultdef{flow/jeep_posefix_C_bases-F10-ctrl}{mask_ssim}{0.717}{0.001}{3}
\resultdef{flow/jeep_posefix_C_bases-F10-ctrl}{mid_lpips}{0.066}{0.000}{3}
\resultdef{flow/jeep_posefix_C_bases-F10-ctrl}{mid_mask_lpips}{0.160}{0.001}{3}
\resultdef{flow/jeep_posefix_C_bases-F10-ctrl}{mid_mask_psnr}{24.40}{0.05}{3}
\resultdef{flow/jeep_posefix_C_bases-F10-ctrl}{mid_mask_ssim}{0.698}{0.002}{3}
\resultdef{flow/jeep_posefix_C_bases-F10-ctrl}{mid_psnr}{29.96}{0.05}{3}
\resultdef{flow/jeep_posefix_C_bases-F10-ctrl}{mid_ssim}{0.874}{0.001}{3}
\resultdef{flow/jeep_posefix_C_bases-F10-ctrl}{n_dynamic}{21667}{1467}{3}
\resultdef{flow/jeep_posefix_C_bases-F10-ctrl}{n_static}{76857}{434}{3}
\resultdef{flow/jeep_posefix_C_bases-F10-ctrl}{psnr}{30.54}{0.02}{3}
\resultdef{flow/jeep_posefix_C_bases-F10-ctrl}{ssim}{0.880}{0.000}{3}
\resultdef{flow/jeep_posefix_C_bases-F10-ctrl}{train_minutes}{35}{0}{3}
\resultdef{flow/jeep_posefix_C_bases-F10-fin}{iter_ms_p50}{81}{5}{3}
\resultdef{flow/jeep_posefix_C_bases-F10-fin}{iter_ms_p95}{125}{3}{3}
\resultdef{flow/jeep_posefix_C_bases-F10-fin}{lpips}{0.057}{0.001}{3}
\resultdef{flow/jeep_posefix_C_bases-F10-fin}{mask_lpips}{0.132}{0.003}{3}
\resultdef{flow/jeep_posefix_C_bases-F10-fin}{mask_psnr}{25.43}{0.09}{3}
\resultdef{flow/jeep_posefix_C_bases-F10-fin}{mask_ssim}{0.732}{0.002}{3}
\resultdef{flow/jeep_posefix_C_bases-F10-fin}{mid_lpips}{0.062}{0.001}{3}
\resultdef{flow/jeep_posefix_C_bases-F10-fin}{mid_mask_lpips}{0.141}{0.002}{3}
\resultdef{flow/jeep_posefix_C_bases-F10-fin}{mid_mask_psnr}{24.76}{0.11}{3}
\resultdef{flow/jeep_posefix_C_bases-F10-fin}{mid_mask_ssim}{0.711}{0.004}{3}
\resultdef{flow/jeep_posefix_C_bases-F10-fin}{mid_psnr}{29.94}{0.06}{3}
\resultdef{flow/jeep_posefix_C_bases-F10-fin}{mid_ssim}{0.875}{0.000}{3}
\resultdef{flow/jeep_posefix_C_bases-F10-fin}{n_dynamic}{22109}{341}{3}
\resultdef{flow/jeep_posefix_C_bases-F10-fin}{n_static}{69840}{7425}{3}
\resultdef{flow/jeep_posefix_C_bases-F10-fin}{psnr}{30.59}{0.03}{3}
\resultdef{flow/jeep_posefix_C_bases-F10-fin}{ssim}{0.881}{0.000}{3}
\resultdef{flow/jeep_posefix_C_bases-F10-fin}{train_minutes}{39}{1}{3}
\resultdef{flow/jeep_posefix_C_bases-F10-looBASES}{iter_ms_p50}{144}{25}{3}
\resultdef{flow/jeep_posefix_C_bases-F10-looBASES}{iter_ms_p95}{382}{112}{3}
\resultdef{flow/jeep_posefix_C_bases-F10-looBASES}{lpips}{0.057}{0.000}{3}
\resultdef{flow/jeep_posefix_C_bases-F10-looBASES}{mask_lpips}{0.133}{0.002}{3}
\resultdef{flow/jeep_posefix_C_bases-F10-looBASES}{mask_psnr}{25.42}{0.04}{3}
\resultdef{flow/jeep_posefix_C_bases-F10-looBASES}{mask_ssim}{0.732}{0.001}{3}
\resultdef{flow/jeep_posefix_C_bases-F10-looBASES}{mid_lpips}{0.062}{0.001}{3}
\resultdef{flow/jeep_posefix_C_bases-F10-looBASES}{mid_mask_lpips}{0.144}{0.002}{3}
\resultdef{flow/jeep_posefix_C_bases-F10-looBASES}{mid_mask_psnr}{24.80}{0.03}{3}
\resultdef{flow/jeep_posefix_C_bases-F10-looBASES}{mid_mask_ssim}{0.712}{0.002}{3}
\resultdef{flow/jeep_posefix_C_bases-F10-looBASES}{mid_psnr}{29.85}{0.04}{3}
\resultdef{flow/jeep_posefix_C_bases-F10-looBASES}{mid_ssim}{0.873}{0.001}{3}
\resultdef{flow/jeep_posefix_C_bases-F10-looBASES}{n_dynamic}{32976}{6377}{3}
\resultdef{flow/jeep_posefix_C_bases-F10-looBASES}{n_static}{62284}{3305}{3}
\resultdef{flow/jeep_posefix_C_bases-F10-looBASES}{psnr}{30.49}{0.03}{3}
\resultdef{flow/jeep_posefix_C_bases-F10-looBASES}{ssim}{0.880}{0.001}{3}
\resultdef{flow/jeep_posefix_C_bases-F10-looBASES}{tides_auc_g2s}{0.642}{0.002}{3}
\resultdef{flow/jeep_posefix_C_bases-F10-looBASES}{tides_auc_s2g}{0.929}{0.002}{3}
\resultdef{flow/jeep_posefix_C_bases-F10-looBASES}{tides_f1}{0.677}{0.003}{3}
\resultdef{flow/jeep_posefix_C_bases-F10-looBASES}{tides_f1_off}{0.662}{0.003}{3}
\resultdef{flow/jeep_posefix_C_bases-F10-looBASES}{tides_f1_on}{0.692}{0.004}{3}
\resultdef{flow/jeep_posefix_C_bases-F10-looBASES}{tides_lnn}{0.296}{0.002}{3}
\resultdef{flow/jeep_posefix_C_bases-F10-looBASES}{tides_ratio}{0.54}{0.00}{3}
\resultdef{flow/jeep_posefix_C_bases-F10-looBASES}{train_minutes}{86}{17}{3}
\resultdef{flow/jeep_posefix_C_bases-F10-looCGRAD}{iter_ms_p50}{211}{162}{3}
\resultdef{flow/jeep_posefix_C_bases-F10-looCGRAD}{iter_ms_p95}{552}{226}{3}
\resultdef{flow/jeep_posefix_C_bases-F10-looCGRAD}{lpips}{0.061}{0.001}{3}
\resultdef{flow/jeep_posefix_C_bases-F10-looCGRAD}{mask_lpips}{0.142}{0.002}{3}
\resultdef{flow/jeep_posefix_C_bases-F10-looCGRAD}{mask_psnr}{24.98}{0.04}{3}
\resultdef{flow/jeep_posefix_C_bases-F10-looCGRAD}{mask_ssim}{0.721}{0.000}{3}
\resultdef{flow/jeep_posefix_C_bases-F10-looCGRAD}{mid_lpips}{0.066}{0.001}{3}
\resultdef{flow/jeep_posefix_C_bases-F10-looCGRAD}{mid_mask_lpips}{0.153}{0.003}{3}
\resultdef{flow/jeep_posefix_C_bases-F10-looCGRAD}{mid_mask_psnr}{24.27}{0.03}{3}
\resultdef{flow/jeep_posefix_C_bases-F10-looCGRAD}{mid_mask_ssim}{0.698}{0.001}{3}
\resultdef{flow/jeep_posefix_C_bases-F10-looCGRAD}{mid_psnr}{29.25}{0.06}{3}
\resultdef{flow/jeep_posefix_C_bases-F10-looCGRAD}{mid_ssim}{0.869}{0.002}{3}
\resultdef{flow/jeep_posefix_C_bases-F10-looCGRAD}{n_dynamic}{31821}{1577}{3}
\resultdef{flow/jeep_posefix_C_bases-F10-looCGRAD}{n_static}{62341}{5581}{3}
\resultdef{flow/jeep_posefix_C_bases-F10-looCGRAD}{psnr}{29.92}{0.04}{3}
\resultdef{flow/jeep_posefix_C_bases-F10-looCGRAD}{ssim}{0.877}{0.001}{3}
\resultdef{flow/jeep_posefix_C_bases-F10-looCGRAD}{tides_auc_g2s}{0.636}{0.005}{3}
\resultdef{flow/jeep_posefix_C_bases-F10-looCGRAD}{tides_auc_s2g}{0.933}{0.005}{3}
\resultdef{flow/jeep_posefix_C_bases-F10-looCGRAD}{tides_f1}{0.673}{0.009}{3}
\resultdef{flow/jeep_posefix_C_bases-F10-looCGRAD}{tides_f1_off}{0.659}{0.009}{3}
\resultdef{flow/jeep_posefix_C_bases-F10-looCGRAD}{tides_f1_on}{0.688}{0.009}{3}
\resultdef{flow/jeep_posefix_C_bases-F10-looCGRAD}{tides_lnn}{0.297}{0.006}{3}
\resultdef{flow/jeep_posefix_C_bases-F10-looCGRAD}{tides_ratio}{0.52}{0.01}{3}
\resultdef{flow/jeep_posefix_C_bases-F10-looCGRAD}{train_minutes}{114}{56}{3}
\resultdef{flow/jeep_posefix_C_bases-F10-looCMAX}{iter_ms_p50}{108}{16}{3}
\resultdef{flow/jeep_posefix_C_bases-F10-looCMAX}{iter_ms_p95}{390}{18}{3}
\resultdef{flow/jeep_posefix_C_bases-F10-looCMAX}{lpips}{0.057}{0.000}{3}
\resultdef{flow/jeep_posefix_C_bases-F10-looCMAX}{mask_lpips}{0.133}{0.002}{3}
\resultdef{flow/jeep_posefix_C_bases-F10-looCMAX}{mask_psnr}{25.37}{0.04}{3}
\resultdef{flow/jeep_posefix_C_bases-F10-looCMAX}{mask_ssim}{0.728}{0.002}{3}
\resultdef{flow/jeep_posefix_C_bases-F10-looCMAX}{mid_lpips}{0.062}{0.000}{3}
\resultdef{flow/jeep_posefix_C_bases-F10-looCMAX}{mid_mask_lpips}{0.144}{0.002}{3}
\resultdef{flow/jeep_posefix_C_bases-F10-looCMAX}{mid_mask_psnr}{24.69}{0.09}{3}
\resultdef{flow/jeep_posefix_C_bases-F10-looCMAX}{mid_mask_ssim}{0.706}{0.005}{3}
\resultdef{flow/jeep_posefix_C_bases-F10-looCMAX}{mid_psnr}{29.69}{0.05}{3}
\resultdef{flow/jeep_posefix_C_bases-F10-looCMAX}{mid_ssim}{0.871}{0.001}{3}
\resultdef{flow/jeep_posefix_C_bases-F10-looCMAX}{n_dynamic}{28638}{3456}{3}
\resultdef{flow/jeep_posefix_C_bases-F10-looCMAX}{n_static}{58386}{5404}{3}
\resultdef{flow/jeep_posefix_C_bases-F10-looCMAX}{psnr}{30.43}{0.03}{3}
\resultdef{flow/jeep_posefix_C_bases-F10-looCMAX}{ssim}{0.879}{0.001}{3}
\resultdef{flow/jeep_posefix_C_bases-F10-looCMAX}{tides_auc_g2s}{0.641}{0.001}{3}
\resultdef{flow/jeep_posefix_C_bases-F10-looCMAX}{tides_auc_s2g}{0.934}{0.004}{3}
\resultdef{flow/jeep_posefix_C_bases-F10-looCMAX}{tides_f1}{0.681}{0.003}{3}
\resultdef{flow/jeep_posefix_C_bases-F10-looCMAX}{tides_f1_off}{0.666}{0.003}{3}
\resultdef{flow/jeep_posefix_C_bases-F10-looCMAX}{tides_f1_on}{0.696}{0.002}{3}
\resultdef{flow/jeep_posefix_C_bases-F10-looCMAX}{tides_lnn}{0.293}{0.003}{3}
\resultdef{flow/jeep_posefix_C_bases-F10-looCMAX}{tides_ratio}{0.52}{0.01}{3}
\resultdef{flow/jeep_posefix_C_bases-F10-looCMAX}{train_minutes}{81}{4}{3}
\resultdef{flow/jeep_posefix_C_bases-F10-looTL}{iter_ms_p50}{182}{131}{3}
\resultdef{flow/jeep_posefix_C_bases-F10-looTL}{iter_ms_p95}{508}{153}{3}
\resultdef{flow/jeep_posefix_C_bases-F10-looTL}{lpips}{0.061}{0.001}{3}
\resultdef{flow/jeep_posefix_C_bases-F10-looTL}{mask_lpips}{0.145}{0.005}{3}
\resultdef{flow/jeep_posefix_C_bases-F10-looTL}{mask_psnr}{25.07}{0.03}{3}
\resultdef{flow/jeep_posefix_C_bases-F10-looTL}{mask_ssim}{0.718}{0.000}{3}
\resultdef{flow/jeep_posefix_C_bases-F10-looTL}{mid_lpips}{0.067}{0.001}{3}
\resultdef{flow/jeep_posefix_C_bases-F10-looTL}{mid_mask_lpips}{0.156}{0.005}{3}
\resultdef{flow/jeep_posefix_C_bases-F10-looTL}{mid_mask_psnr}{24.40}{0.03}{3}
\resultdef{flow/jeep_posefix_C_bases-F10-looTL}{mid_mask_ssim}{0.695}{0.001}{3}
\resultdef{flow/jeep_posefix_C_bases-F10-looTL}{mid_psnr}{29.61}{0.19}{3}
\resultdef{flow/jeep_posefix_C_bases-F10-looTL}{mid_ssim}{0.870}{0.003}{3}
\resultdef{flow/jeep_posefix_C_bases-F10-looTL}{n_dynamic}{27246}{2446}{3}
\resultdef{flow/jeep_posefix_C_bases-F10-looTL}{n_static}{64856}{9817}{3}
\resultdef{flow/jeep_posefix_C_bases-F10-looTL}{psnr}{30.31}{0.14}{3}
\resultdef{flow/jeep_posefix_C_bases-F10-looTL}{ssim}{0.877}{0.002}{3}
\resultdef{flow/jeep_posefix_C_bases-F10-looTL}{tides_auc_g2s}{0.646}{0.001}{3}
\resultdef{flow/jeep_posefix_C_bases-F10-looTL}{tides_auc_s2g}{0.917}{0.013}{3}
\resultdef{flow/jeep_posefix_C_bases-F10-looTL}{tides_f1}{0.670}{0.009}{3}
\resultdef{flow/jeep_posefix_C_bases-F10-looTL}{tides_f1_off}{0.656}{0.009}{3}
\resultdef{flow/jeep_posefix_C_bases-F10-looTL}{tides_f1_on}{0.685}{0.009}{3}
\resultdef{flow/jeep_posefix_C_bases-F10-looTL}{tides_lnn}{0.302}{0.008}{3}
\resultdef{flow/jeep_posefix_C_bases-F10-looTL}{tides_ratio}{0.55}{0.02}{3}
\resultdef{flow/jeep_posefix_C_bases-F10-looTL}{train_minutes}{103}{39}{3}
\resultdef{flow/jeep_posefix_C_bases-F10-rgb}{iter_ms_p50}{22}{1}{3}
\resultdef{flow/jeep_posefix_C_bases-F10-rgb}{iter_ms_p95}{24}{1}{3}
\resultdef{flow/jeep_posefix_C_bases-F10-rgb}{lpips}{0.062}{0.003}{3}
\resultdef{flow/jeep_posefix_C_bases-F10-rgb}{mask_lpips}{0.124}{0.005}{3}
\resultdef{flow/jeep_posefix_C_bases-F10-rgb}{mask_psnr}{23.12}{0.15}{3}
\resultdef{flow/jeep_posefix_C_bases-F10-rgb}{mask_ssim}{0.700}{0.006}{3}
\resultdef{flow/jeep_posefix_C_bases-F10-rgb}{mid_lpips}{0.070}{0.005}{3}
\resultdef{flow/jeep_posefix_C_bases-F10-rgb}{mid_mask_lpips}{0.140}{0.008}{3}
\resultdef{flow/jeep_posefix_C_bases-F10-rgb}{mid_mask_psnr}{22.04}{0.27}{3}
\resultdef{flow/jeep_posefix_C_bases-F10-rgb}{mid_mask_ssim}{0.676}{0.004}{3}
\resultdef{flow/jeep_posefix_C_bases-F10-rgb}{mid_psnr}{27.74}{0.34}{3}
\resultdef{flow/jeep_posefix_C_bases-F10-rgb}{mid_ssim}{0.869}{0.002}{3}
\resultdef{flow/jeep_posefix_C_bases-F10-rgb}{n_dynamic}{47041}{17028}{3}
\resultdef{flow/jeep_posefix_C_bases-F10-rgb}{n_static}{100774}{15264}{3}
\resultdef{flow/jeep_posefix_C_bases-F10-rgb}{psnr}{28.68}{0.29}{3}
\resultdef{flow/jeep_posefix_C_bases-F10-rgb}{ssim}{0.875}{0.002}{3}
\resultdef{flow/jeep_posefix_C_bases-F10-rgb}{train_minutes}{10}{0}{3}
\resultdef{flow/jeep_posefix_D_bases-F10-fin}{iter_ms_p50}{87}{4}{3}
\resultdef{flow/jeep_posefix_D_bases-F10-fin}{iter_ms_p95}{123}{6}{3}
\resultdef{flow/jeep_posefix_D_bases-F10-fin}{lpips}{0.085}{0.002}{3}
\resultdef{flow/jeep_posefix_D_bases-F10-fin}{mask_lpips}{0.191}{0.001}{3}
\resultdef{flow/jeep_posefix_D_bases-F10-fin}{mask_psnr}{22.46}{0.10}{3}
\resultdef{flow/jeep_posefix_D_bases-F10-fin}{mask_ssim}{0.638}{0.007}{3}
\resultdef{flow/jeep_posefix_D_bases-F10-fin}{mid_lpips}{0.101}{0.002}{3}
\resultdef{flow/jeep_posefix_D_bases-F10-fin}{mid_mask_lpips}{0.230}{0.004}{3}
\resultdef{flow/jeep_posefix_D_bases-F10-fin}{mid_mask_psnr}{21.11}{0.22}{3}
\resultdef{flow/jeep_posefix_D_bases-F10-fin}{mid_mask_ssim}{0.598}{0.009}{3}
\resultdef{flow/jeep_posefix_D_bases-F10-fin}{mid_psnr}{25.91}{0.11}{3}
\resultdef{flow/jeep_posefix_D_bases-F10-fin}{mid_ssim}{0.836}{0.002}{3}
\resultdef{flow/jeep_posefix_D_bases-F10-fin}{n_dynamic}{21677}{12335}{3}
\resultdef{flow/jeep_posefix_D_bases-F10-fin}{n_static}{104023}{6941}{3}
\resultdef{flow/jeep_posefix_D_bases-F10-fin}{psnr}{27.37}{0.08}{3}
\resultdef{flow/jeep_posefix_D_bases-F10-fin}{ssim}{0.850}{0.002}{3}
\resultdef{flow/jeep_posefix_D_bases-F10-fin}{train_minutes}{40}{2}{3}
\resultdef{flow/jeep_posefix_D_bases-F10-rgb}{iter_ms_p50}{21}{0}{3}
\resultdef{flow/jeep_posefix_D_bases-F10-rgb}{iter_ms_p95}{24}{1}{3}
\resultdef{flow/jeep_posefix_D_bases-F10-rgb}{lpips}{0.135}{0.002}{3}
\resultdef{flow/jeep_posefix_D_bases-F10-rgb}{mask_lpips}{0.276}{0.007}{3}
\resultdef{flow/jeep_posefix_D_bases-F10-rgb}{mask_psnr}{17.13}{0.18}{3}
\resultdef{flow/jeep_posefix_D_bases-F10-rgb}{mask_ssim}{0.489}{0.012}{3}
\resultdef{flow/jeep_posefix_D_bases-F10-rgb}{mid_lpips}{0.154}{0.008}{3}
\resultdef{flow/jeep_posefix_D_bases-F10-rgb}{mid_mask_lpips}{0.321}{0.019}{3}
\resultdef{flow/jeep_posefix_D_bases-F10-rgb}{mid_mask_psnr}{15.65}{0.43}{3}
\resultdef{flow/jeep_posefix_D_bases-F10-rgb}{mid_mask_ssim}{0.443}{0.022}{3}
\resultdef{flow/jeep_posefix_D_bases-F10-rgb}{mid_psnr}{21.36}{0.34}{3}
\resultdef{flow/jeep_posefix_D_bases-F10-rgb}{mid_ssim}{0.794}{0.005}{3}
\resultdef{flow/jeep_posefix_D_bases-F10-rgb}{n_dynamic}{33427}{8666}{3}
\resultdef{flow/jeep_posefix_D_bases-F10-rgb}{n_static}{127411}{9564}{3}
\resultdef{flow/jeep_posefix_D_bases-F10-rgb}{psnr}{22.53}{0.10}{3}
\resultdef{flow/jeep_posefix_D_bases-F10-rgb}{ssim}{0.810}{0.002}{3}
\resultdef{flow/jeep_posefix_D_bases-F10-rgb}{train_minutes}{10}{0}{3}
\resultdef{flow/sunflower_B_bases-F10-fin}{iter_ms_p50}{89}{2}{3}
\resultdef{flow/sunflower_B_bases-F10-fin}{iter_ms_p95}{125}{2}{3}
\resultdef{flow/sunflower_B_bases-F10-fin}{lpips}{0.039}{0.000}{3}
\resultdef{flow/sunflower_B_bases-F10-fin}{mask_lpips}{0.042}{0.001}{3}
\resultdef{flow/sunflower_B_bases-F10-fin}{mask_psnr}{27.54}{0.17}{3}
\resultdef{flow/sunflower_B_bases-F10-fin}{mask_ssim}{0.828}{0.003}{3}
\resultdef{flow/sunflower_B_bases-F10-fin}{mid_lpips}{0.040}{0.000}{3}
\resultdef{flow/sunflower_B_bases-F10-fin}{mid_mask_lpips}{0.045}{0.001}{3}
\resultdef{flow/sunflower_B_bases-F10-fin}{mid_mask_psnr}{26.69}{0.22}{3}
\resultdef{flow/sunflower_B_bases-F10-fin}{mid_mask_ssim}{0.815}{0.003}{3}
\resultdef{flow/sunflower_B_bases-F10-fin}{mid_psnr}{31.61}{0.08}{3}
\resultdef{flow/sunflower_B_bases-F10-fin}{mid_ssim}{0.902}{0.000}{3}
\resultdef{flow/sunflower_B_bases-F10-fin}{n_dynamic}{14871}{707}{3}
\resultdef{flow/sunflower_B_bases-F10-fin}{n_static}{107960}{3839}{3}
\resultdef{flow/sunflower_B_bases-F10-fin}{psnr}{31.98}{0.06}{3}
\resultdef{flow/sunflower_B_bases-F10-fin}{ssim}{0.904}{0.000}{3}
\resultdef{flow/sunflower_B_bases-F10-fin}{train_minutes}{41}{1}{3}
\resultdef{flow/sunflower_B_bases-F10-rgb}{iter_ms_p50}{21}{0}{3}
\resultdef{flow/sunflower_B_bases-F10-rgb}{iter_ms_p95}{23}{0}{3}
\resultdef{flow/sunflower_B_bases-F10-rgb}{lpips}{0.034}{0.001}{3}
\resultdef{flow/sunflower_B_bases-F10-rgb}{mask_lpips}{0.047}{0.002}{3}
\resultdef{flow/sunflower_B_bases-F10-rgb}{mask_psnr}{24.28}{0.20}{3}
\resultdef{flow/sunflower_B_bases-F10-rgb}{mask_ssim}{0.765}{0.003}{3}
\resultdef{flow/sunflower_B_bases-F10-rgb}{mid_lpips}{0.036}{0.001}{3}
\resultdef{flow/sunflower_B_bases-F10-rgb}{mid_mask_lpips}{0.050}{0.002}{3}
\resultdef{flow/sunflower_B_bases-F10-rgb}{mid_mask_psnr}{23.42}{0.22}{3}
\resultdef{flow/sunflower_B_bases-F10-rgb}{mid_mask_ssim}{0.749}{0.003}{3}
\resultdef{flow/sunflower_B_bases-F10-rgb}{mid_psnr}{30.17}{0.14}{3}
\resultdef{flow/sunflower_B_bases-F10-rgb}{mid_ssim}{0.896}{0.000}{3}
\resultdef{flow/sunflower_B_bases-F10-rgb}{n_dynamic}{13777}{261}{3}
\resultdef{flow/sunflower_B_bases-F10-rgb}{n_static}{100247}{1548}{3}
\resultdef{flow/sunflower_B_bases-F10-rgb}{psnr}{30.72}{0.12}{3}
\resultdef{flow/sunflower_B_bases-F10-rgb}{ssim}{0.899}{0.000}{3}
\resultdef{flow/sunflower_B_bases-F10-rgb}{train_minutes}{10}{0}{3}
\resultdef{flow/sunflower_C_bases-F-ctrl}{iter_ms_p50}{81}{1}{3}
\resultdef{flow/sunflower_C_bases-F-ctrl}{iter_ms_p95}{89}{2}{3}
\resultdef{flow/sunflower_C_bases-F-ctrl}{lpips}{0.053}{0.006}{3}
\resultdef{flow/sunflower_C_bases-F-ctrl}{mask_lpips}{0.083}{0.015}{3}
\resultdef{flow/sunflower_C_bases-F-ctrl}{mask_psnr}{24.64}{0.72}{3}
\resultdef{flow/sunflower_C_bases-F-ctrl}{mask_ssim}{0.792}{0.009}{3}
\resultdef{flow/sunflower_C_bases-F-ctrl}{mid_lpips}{0.060}{0.007}{3}
\resultdef{flow/sunflower_C_bases-F-ctrl}{mid_mask_lpips}{0.097}{0.016}{3}
\resultdef{flow/sunflower_C_bases-F-ctrl}{mid_mask_psnr}{23.55}{0.68}{3}
\resultdef{flow/sunflower_C_bases-F-ctrl}{mid_mask_ssim}{0.778}{0.008}{3}
\resultdef{flow/sunflower_C_bases-F-ctrl}{mid_psnr}{29.94}{0.40}{3}
\resultdef{flow/sunflower_C_bases-F-ctrl}{mid_ssim}{0.894}{0.001}{3}
\resultdef{flow/sunflower_C_bases-F-ctrl}{n_dynamic}{8592}{813}{3}
\resultdef{flow/sunflower_C_bases-F-ctrl}{n_static}{120682}{3516}{3}
\resultdef{flow/sunflower_C_bases-F-ctrl}{psnr}{30.51}{0.39}{3}
\resultdef{flow/sunflower_C_bases-F-ctrl}{ssim}{0.897}{0.001}{3}
\resultdef{flow/sunflower_C_bases-F-ctrl}{train_minutes}{35}{0}{3}
\resultdef{flow/sunflower_C_bases-F-fin}{iter_ms_p50}{81}{6}{3}
\resultdef{flow/sunflower_C_bases-F-fin}{iter_ms_p95}{135}{10}{3}
\resultdef{flow/sunflower_C_bases-F-fin}{lpips}{0.053}{0.004}{3}
\resultdef{flow/sunflower_C_bases-F-fin}{mask_lpips}{0.082}{0.010}{3}
\resultdef{flow/sunflower_C_bases-F-fin}{mask_psnr}{24.59}{0.67}{3}
\resultdef{flow/sunflower_C_bases-F-fin}{mask_ssim}{0.787}{0.011}{3}
\resultdef{flow/sunflower_C_bases-F-fin}{mid_lpips}{0.059}{0.005}{3}
\resultdef{flow/sunflower_C_bases-F-fin}{mid_mask_lpips}{0.096}{0.009}{3}
\resultdef{flow/sunflower_C_bases-F-fin}{mid_mask_psnr}{23.56}{0.48}{3}
\resultdef{flow/sunflower_C_bases-F-fin}{mid_mask_ssim}{0.773}{0.010}{3}
\resultdef{flow/sunflower_C_bases-F-fin}{mid_psnr}{29.93}{0.27}{3}
\resultdef{flow/sunflower_C_bases-F-fin}{mid_ssim}{0.893}{0.001}{3}
\resultdef{flow/sunflower_C_bases-F-fin}{n_dynamic}{12104}{166}{3}
\resultdef{flow/sunflower_C_bases-F-fin}{n_static}{117811}{3399}{3}
\resultdef{flow/sunflower_C_bases-F-fin}{psnr}{30.49}{0.33}{3}
\resultdef{flow/sunflower_C_bases-F-fin}{ssim}{0.896}{0.001}{3}
\resultdef{flow/sunflower_C_bases-F-fin}{train_minutes}{40}{1}{3}
\resultdef{flow/sunflower_C_bases-F10-ctrl}{iter_ms_p50}{70}{1}{3}
\resultdef{flow/sunflower_C_bases-F10-ctrl}{iter_ms_p95}{75}{2}{3}
\resultdef{flow/sunflower_C_bases-F10-ctrl}{lpips}{0.065}{0.003}{3}
\resultdef{flow/sunflower_C_bases-F10-ctrl}{mask_lpips}{0.109}{0.007}{3}
\resultdef{flow/sunflower_C_bases-F10-ctrl}{mask_psnr}{22.89}{0.22}{3}
\resultdef{flow/sunflower_C_bases-F10-ctrl}{mask_ssim}{0.762}{0.006}{3}
\resultdef{flow/sunflower_C_bases-F10-ctrl}{mid_lpips}{0.074}{0.004}{3}
\resultdef{flow/sunflower_C_bases-F10-ctrl}{mid_mask_lpips}{0.133}{0.009}{3}
\resultdef{flow/sunflower_C_bases-F10-ctrl}{mid_mask_psnr}{21.58}{0.26}{3}
\resultdef{flow/sunflower_C_bases-F10-ctrl}{mid_mask_ssim}{0.743}{0.006}{3}
\resultdef{flow/sunflower_C_bases-F10-ctrl}{mid_psnr}{28.72}{0.15}{3}
\resultdef{flow/sunflower_C_bases-F10-ctrl}{mid_ssim}{0.889}{0.001}{3}
\resultdef{flow/sunflower_C_bases-F10-ctrl}{n_dynamic}{9329}{2023}{3}
\resultdef{flow/sunflower_C_bases-F10-ctrl}{n_static}{126693}{6074}{3}
\resultdef{flow/sunflower_C_bases-F10-ctrl}{psnr}{29.47}{0.11}{3}
\resultdef{flow/sunflower_C_bases-F10-ctrl}{ssim}{0.892}{0.001}{3}
\resultdef{flow/sunflower_C_bases-F10-ctrl}{train_minutes}{30}{0}{3}
\resultdef{flow/sunflower_C_bases-F10-fin}{iter_ms_p50}{84}{8}{3}
\resultdef{flow/sunflower_C_bases-F10-fin}{iter_ms_p95}{120}{7}{3}
\resultdef{flow/sunflower_C_bases-F10-fin}{lpips}{0.054}{0.002}{3}
\resultdef{flow/sunflower_C_bases-F10-fin}{mask_lpips}{0.081}{0.006}{3}
\resultdef{flow/sunflower_C_bases-F10-fin}{mask_psnr}{24.20}{0.25}{3}
\resultdef{flow/sunflower_C_bases-F10-fin}{mask_ssim}{0.779}{0.004}{3}
\resultdef{flow/sunflower_C_bases-F10-fin}{mid_lpips}{0.062}{0.002}{3}
\resultdef{flow/sunflower_C_bases-F10-fin}{mid_mask_lpips}{0.101}{0.009}{3}
\resultdef{flow/sunflower_C_bases-F10-fin}{mid_mask_psnr}{22.74}{0.30}{3}
\resultdef{flow/sunflower_C_bases-F10-fin}{mid_mask_ssim}{0.758}{0.005}{3}
\resultdef{flow/sunflower_C_bases-F10-fin}{mid_psnr}{29.30}{0.14}{3}
\resultdef{flow/sunflower_C_bases-F10-fin}{mid_ssim}{0.891}{0.001}{3}
\resultdef{flow/sunflower_C_bases-F10-fin}{n_dynamic}{12700}{2056}{3}
\resultdef{flow/sunflower_C_bases-F10-fin}{n_static}{118628}{5231}{3}
\resultdef{flow/sunflower_C_bases-F10-fin}{psnr}{30.13}{0.10}{3}
\resultdef{flow/sunflower_C_bases-F10-fin}{ssim}{0.894}{0.001}{3}
\resultdef{flow/sunflower_C_bases-F10-fin}{train_minutes}{39}{3}{3}
\resultdef{flow/sunflower_C_bases-F10-looBASES}{iter_ms_p50}{151}{14}{3}
\resultdef{flow/sunflower_C_bases-F10-looBASES}{iter_ms_p95}{636}{140}{3}
\resultdef{flow/sunflower_C_bases-F10-looBASES}{lpips}{0.054}{0.003}{3}
\resultdef{flow/sunflower_C_bases-F10-looBASES}{mask_lpips}{0.083}{0.009}{3}
\resultdef{flow/sunflower_C_bases-F10-looBASES}{mask_psnr}{24.14}{0.45}{3}
\resultdef{flow/sunflower_C_bases-F10-looBASES}{mask_ssim}{0.781}{0.009}{3}
\resultdef{flow/sunflower_C_bases-F10-looBASES}{mid_lpips}{0.062}{0.003}{3}
\resultdef{flow/sunflower_C_bases-F10-looBASES}{mid_mask_lpips}{0.103}{0.011}{3}
\resultdef{flow/sunflower_C_bases-F10-looBASES}{mid_mask_psnr}{22.58}{0.35}{3}
\resultdef{flow/sunflower_C_bases-F10-looBASES}{mid_mask_ssim}{0.759}{0.007}{3}
\resultdef{flow/sunflower_C_bases-F10-looBASES}{mid_psnr}{29.23}{0.22}{3}
\resultdef{flow/sunflower_C_bases-F10-looBASES}{mid_ssim}{0.891}{0.001}{3}
\resultdef{flow/sunflower_C_bases-F10-looBASES}{n_dynamic}{11946}{149}{3}
\resultdef{flow/sunflower_C_bases-F10-looBASES}{n_static}{116752}{486}{3}
\resultdef{flow/sunflower_C_bases-F10-looBASES}{psnr}{30.10}{0.25}{3}
\resultdef{flow/sunflower_C_bases-F10-looBASES}{ssim}{0.895}{0.001}{3}
\resultdef{flow/sunflower_C_bases-F10-looBASES}{tides_auc_g2s}{0.656}{0.005}{3}
\resultdef{flow/sunflower_C_bases-F10-looBASES}{tides_auc_s2g}{0.951}{0.001}{3}
\resultdef{flow/sunflower_C_bases-F10-looBASES}{tides_f1}{0.715}{0.005}{3}
\resultdef{flow/sunflower_C_bases-F10-looBASES}{tides_f1_off}{0.708}{0.005}{3}
\resultdef{flow/sunflower_C_bases-F10-looBASES}{tides_f1_on}{0.722}{0.005}{3}
\resultdef{flow/sunflower_C_bases-F10-looBASES}{tides_lnn}{0.277}{0.003}{3}
\resultdef{flow/sunflower_C_bases-F10-looBASES}{tides_ratio}{0.52}{0.01}{3}
\resultdef{flow/sunflower_C_bases-F10-looBASES}{train_minutes}{109}{14}{3}
\resultdef{flow/sunflower_C_bases-F10-looCGRAD}{iter_ms_p50}{110}{22}{3}
\resultdef{flow/sunflower_C_bases-F10-looCGRAD}{iter_ms_p95}{429}{51}{3}
\resultdef{flow/sunflower_C_bases-F10-looCGRAD}{lpips}{0.057}{0.001}{3}
\resultdef{flow/sunflower_C_bases-F10-looCGRAD}{mask_lpips}{0.084}{0.002}{3}
\resultdef{flow/sunflower_C_bases-F10-looCGRAD}{mask_psnr}{24.10}{0.02}{3}
\resultdef{flow/sunflower_C_bases-F10-looCGRAD}{mask_ssim}{0.777}{0.002}{3}
\resultdef{flow/sunflower_C_bases-F10-looCGRAD}{mid_lpips}{0.066}{0.001}{3}
\resultdef{flow/sunflower_C_bases-F10-looCGRAD}{mid_mask_lpips}{0.104}{0.003}{3}
\resultdef{flow/sunflower_C_bases-F10-looCGRAD}{mid_mask_psnr}{22.59}{0.13}{3}
\resultdef{flow/sunflower_C_bases-F10-looCGRAD}{mid_mask_ssim}{0.755}{0.003}{3}
\resultdef{flow/sunflower_C_bases-F10-looCGRAD}{mid_psnr}{28.83}{0.09}{3}
\resultdef{flow/sunflower_C_bases-F10-looCGRAD}{mid_ssim}{0.887}{0.000}{3}
\resultdef{flow/sunflower_C_bases-F10-looCGRAD}{n_dynamic}{14449}{1350}{3}
\resultdef{flow/sunflower_C_bases-F10-looCGRAD}{n_static}{119179}{3808}{3}
\resultdef{flow/sunflower_C_bases-F10-looCGRAD}{psnr}{29.64}{0.08}{3}
\resultdef{flow/sunflower_C_bases-F10-looCGRAD}{ssim}{0.891}{0.000}{3}
\resultdef{flow/sunflower_C_bases-F10-looCGRAD}{tides_auc_g2s}{0.652}{0.008}{3}
\resultdef{flow/sunflower_C_bases-F10-looCGRAD}{tides_auc_s2g}{0.950}{0.001}{3}
\resultdef{flow/sunflower_C_bases-F10-looCGRAD}{tides_f1}{0.710}{0.007}{3}
\resultdef{flow/sunflower_C_bases-F10-looCGRAD}{tides_f1_off}{0.704}{0.008}{3}
\resultdef{flow/sunflower_C_bases-F10-looCGRAD}{tides_f1_on}{0.716}{0.008}{3}
\resultdef{flow/sunflower_C_bases-F10-looCGRAD}{tides_lnn}{0.280}{0.004}{3}
\resultdef{flow/sunflower_C_bases-F10-looCGRAD}{tides_ratio}{0.52}{0.02}{3}
\resultdef{flow/sunflower_C_bases-F10-looCGRAD}{train_minutes}{75}{9}{3}
\resultdef{flow/sunflower_C_bases-F10-looCMAX}{iter_ms_p50}{107}{16}{3}
\resultdef{flow/sunflower_C_bases-F10-looCMAX}{iter_ms_p95}{381}{36}{3}
\resultdef{flow/sunflower_C_bases-F10-looCMAX}{lpips}{0.055}{0.002}{3}
\resultdef{flow/sunflower_C_bases-F10-looCMAX}{mask_lpips}{0.085}{0.004}{3}
\resultdef{flow/sunflower_C_bases-F10-looCMAX}{mask_psnr}{23.81}{0.21}{3}
\resultdef{flow/sunflower_C_bases-F10-looCMAX}{mask_ssim}{0.770}{0.003}{3}
\resultdef{flow/sunflower_C_bases-F10-looCMAX}{mid_lpips}{0.065}{0.002}{3}
\resultdef{flow/sunflower_C_bases-F10-looCMAX}{mid_mask_lpips}{0.109}{0.005}{3}
\resultdef{flow/sunflower_C_bases-F10-looCMAX}{mid_mask_psnr}{22.25}{0.19}{3}
\resultdef{flow/sunflower_C_bases-F10-looCMAX}{mid_mask_ssim}{0.746}{0.002}{3}
\resultdef{flow/sunflower_C_bases-F10-looCMAX}{mid_psnr}{28.98}{0.11}{3}
\resultdef{flow/sunflower_C_bases-F10-looCMAX}{mid_ssim}{0.889}{0.000}{3}
\resultdef{flow/sunflower_C_bases-F10-looCMAX}{n_dynamic}{12920}{318}{3}
\resultdef{flow/sunflower_C_bases-F10-looCMAX}{n_static}{116313}{4970}{3}
\resultdef{flow/sunflower_C_bases-F10-looCMAX}{psnr}{29.91}{0.13}{3}
\resultdef{flow/sunflower_C_bases-F10-looCMAX}{ssim}{0.893}{0.001}{3}
\resultdef{flow/sunflower_C_bases-F10-looCMAX}{tides_auc_g2s}{0.654}{0.002}{3}
\resultdef{flow/sunflower_C_bases-F10-looCMAX}{tides_auc_s2g}{0.951}{0.000}{3}
\resultdef{flow/sunflower_C_bases-F10-looCMAX}{tides_f1}{0.713}{0.001}{3}
\resultdef{flow/sunflower_C_bases-F10-looCMAX}{tides_f1_off}{0.706}{0.001}{3}
\resultdef{flow/sunflower_C_bases-F10-looCMAX}{tides_f1_on}{0.720}{0.002}{3}
\resultdef{flow/sunflower_C_bases-F10-looCMAX}{tides_lnn}{0.278}{0.001}{3}
\resultdef{flow/sunflower_C_bases-F10-looCMAX}{tides_ratio}{0.52}{0.00}{3}
\resultdef{flow/sunflower_C_bases-F10-looCMAX}{train_minutes}{81}{2}{3}
\resultdef{flow/sunflower_C_bases-F10-looTL}{iter_ms_p50}{182}{132}{3}
\resultdef{flow/sunflower_C_bases-F10-looTL}{iter_ms_p95}{503}{157}{3}
\resultdef{flow/sunflower_C_bases-F10-looTL}{lpips}{0.055}{0.003}{3}
\resultdef{flow/sunflower_C_bases-F10-looTL}{mask_lpips}{0.083}{0.007}{3}
\resultdef{flow/sunflower_C_bases-F10-looTL}{mask_psnr}{24.10}{0.25}{3}
\resultdef{flow/sunflower_C_bases-F10-looTL}{mask_ssim}{0.781}{0.003}{3}
\resultdef{flow/sunflower_C_bases-F10-looTL}{mid_lpips}{0.064}{0.004}{3}
\resultdef{flow/sunflower_C_bases-F10-looTL}{mid_mask_lpips}{0.105}{0.009}{3}
\resultdef{flow/sunflower_C_bases-F10-looTL}{mid_mask_psnr}{22.50}{0.23}{3}
\resultdef{flow/sunflower_C_bases-F10-looTL}{mid_mask_ssim}{0.758}{0.004}{3}
\resultdef{flow/sunflower_C_bases-F10-looTL}{mid_psnr}{29.23}{0.16}{3}
\resultdef{flow/sunflower_C_bases-F10-looTL}{mid_ssim}{0.891}{0.001}{3}
\resultdef{flow/sunflower_C_bases-F10-looTL}{n_dynamic}{10373}{864}{3}
\resultdef{flow/sunflower_C_bases-F10-looTL}{n_static}{123417}{11433}{3}
\resultdef{flow/sunflower_C_bases-F10-looTL}{psnr}{30.10}{0.15}{3}
\resultdef{flow/sunflower_C_bases-F10-looTL}{ssim}{0.895}{0.000}{3}
\resultdef{flow/sunflower_C_bases-F10-looTL}{tides_auc_g2s}{0.661}{0.002}{3}
\resultdef{flow/sunflower_C_bases-F10-looTL}{tides_auc_s2g}{0.952}{0.000}{3}
\resultdef{flow/sunflower_C_bases-F10-looTL}{tides_f1}{0.720}{0.002}{3}
\resultdef{flow/sunflower_C_bases-F10-looTL}{tides_f1_off}{0.712}{0.001}{3}
\resultdef{flow/sunflower_C_bases-F10-looTL}{tides_f1_on}{0.727}{0.003}{3}
\resultdef{flow/sunflower_C_bases-F10-looTL}{tides_lnn}{0.274}{0.001}{3}
\resultdef{flow/sunflower_C_bases-F10-looTL}{tides_ratio}{0.53}{0.01}{3}
\resultdef{flow/sunflower_C_bases-F10-looTL}{train_minutes}{101}{42}{3}
\resultdef{flow/sunflower_C_bases-F10-rgb}{iter_ms_p50}{21}{0}{3}
\resultdef{flow/sunflower_C_bases-F10-rgb}{iter_ms_p95}{24}{3}{3}
\resultdef{flow/sunflower_C_bases-F10-rgb}{lpips}{0.062}{0.002}{3}
\resultdef{flow/sunflower_C_bases-F10-rgb}{mask_lpips}{0.123}{0.005}{3}
\resultdef{flow/sunflower_C_bases-F10-rgb}{mask_psnr}{19.57}{0.05}{3}
\resultdef{flow/sunflower_C_bases-F10-rgb}{mask_ssim}{0.664}{0.001}{3}
\resultdef{flow/sunflower_C_bases-F10-rgb}{mid_lpips}{0.076}{0.002}{3}
\resultdef{flow/sunflower_C_bases-F10-rgb}{mid_mask_lpips}{0.160}{0.006}{3}
\resultdef{flow/sunflower_C_bases-F10-rgb}{mid_mask_psnr}{18.07}{0.04}{3}
\resultdef{flow/sunflower_C_bases-F10-rgb}{mid_mask_ssim}{0.634}{0.001}{3}
\resultdef{flow/sunflower_C_bases-F10-rgb}{mid_psnr}{26.25}{0.03}{3}
\resultdef{flow/sunflower_C_bases-F10-rgb}{mid_ssim}{0.877}{0.000}{3}
\resultdef{flow/sunflower_C_bases-F10-rgb}{n_dynamic}{12099}{600}{3}
\resultdef{flow/sunflower_C_bases-F10-rgb}{n_static}{109768}{6310}{3}
\resultdef{flow/sunflower_C_bases-F10-rgb}{psnr}{27.41}{0.05}{3}
\resultdef{flow/sunflower_C_bases-F10-rgb}{ssim}{0.882}{0.000}{3}
\resultdef{flow/sunflower_C_bases-F10-rgb}{train_minutes}{10}{0}{3}
\resultdef{flow/sunflower_D_bases-F10-fin}{iter_ms_p50}{87}{2}{3}
\resultdef{flow/sunflower_D_bases-F10-fin}{iter_ms_p95}{124}{2}{3}
\resultdef{flow/sunflower_D_bases-F10-fin}{lpips}{0.113}{0.000}{3}
\resultdef{flow/sunflower_D_bases-F10-fin}{mask_lpips}{0.213}{0.004}{3}
\resultdef{flow/sunflower_D_bases-F10-fin}{mask_psnr}{19.44}{0.16}{3}
\resultdef{flow/sunflower_D_bases-F10-fin}{mask_ssim}{0.676}{0.007}{3}
\resultdef{flow/sunflower_D_bases-F10-fin}{mid_lpips}{0.127}{0.001}{3}
\resultdef{flow/sunflower_D_bases-F10-fin}{mid_mask_lpips}{0.235}{0.006}{3}
\resultdef{flow/sunflower_D_bases-F10-fin}{mid_mask_psnr}{19.07}{0.20}{3}
\resultdef{flow/sunflower_D_bases-F10-fin}{mid_mask_ssim}{0.674}{0.007}{3}
\resultdef{flow/sunflower_D_bases-F10-fin}{mid_psnr}{25.38}{0.07}{3}
\resultdef{flow/sunflower_D_bases-F10-fin}{mid_ssim}{0.858}{0.001}{3}
\resultdef{flow/sunflower_D_bases-F10-fin}{n_dynamic}{11242}{1736}{3}
\resultdef{flow/sunflower_D_bases-F10-fin}{n_static}{145519}{8354}{3}
\resultdef{flow/sunflower_D_bases-F10-fin}{psnr}{26.08}{0.03}{3}
\resultdef{flow/sunflower_D_bases-F10-fin}{ssim}{0.864}{0.000}{3}
\resultdef{flow/sunflower_D_bases-F10-fin}{train_minutes}{41}{1}{3}
\resultdef{flow/sunflower_D_bases-F10-rgb}{iter_ms_p50}{20}{0}{3}
\resultdef{flow/sunflower_D_bases-F10-rgb}{iter_ms_p95}{23}{1}{3}
\resultdef{flow/sunflower_D_bases-F10-rgb}{lpips}{0.126}{0.007}{3}
\resultdef{flow/sunflower_D_bases-F10-rgb}{mask_lpips}{0.247}{0.009}{3}
\resultdef{flow/sunflower_D_bases-F10-rgb}{mask_psnr}{17.51}{0.11}{3}
\resultdef{flow/sunflower_D_bases-F10-rgb}{mask_ssim}{0.617}{0.003}{3}
\resultdef{flow/sunflower_D_bases-F10-rgb}{mid_lpips}{0.152}{0.013}{3}
\resultdef{flow/sunflower_D_bases-F10-rgb}{mid_mask_lpips}{0.294}{0.015}{3}
\resultdef{flow/sunflower_D_bases-F10-rgb}{mid_mask_psnr}{16.74}{0.11}{3}
\resultdef{flow/sunflower_D_bases-F10-rgb}{mid_mask_ssim}{0.613}{0.005}{3}
\resultdef{flow/sunflower_D_bases-F10-rgb}{mid_psnr}{23.37}{0.53}{3}
\resultdef{flow/sunflower_D_bases-F10-rgb}{mid_ssim}{0.844}{0.004}{3}
\resultdef{flow/sunflower_D_bases-F10-rgb}{n_dynamic}{5318}{442}{3}
\resultdef{flow/sunflower_D_bases-F10-rgb}{n_static}{141596}{1635}{3}
\resultdef{flow/sunflower_D_bases-F10-rgb}{psnr}{24.52}{0.27}{3}
\resultdef{flow/sunflower_D_bases-F10-rgb}{ssim}{0.852}{0.003}{3}
\resultdef{flow/sunflower_D_bases-F10-rgb}{train_minutes}{10}{0}{3}
\resultdef{gapd/sunflower_D_gapd_T}{iter_ms_p50}{212}{}{1}
\resultdef{gapd/sunflower_D_gapd_T}{iter_ms_p95}{247}{}{1}
\resultdef{gapd/sunflower_D_gapd_T}{lpips}{0.091}{}{1}
\resultdef{gapd/sunflower_D_gapd_T}{mask_lpips}{0.185}{}{1}
\resultdef{gapd/sunflower_D_gapd_T}{mask_psnr}{19.54}{}{1}
\resultdef{gapd/sunflower_D_gapd_T}{mask_ssim}{0.664}{}{1}
\resultdef{gapd/sunflower_D_gapd_T}{mid_lpips}{0.106}{}{1}
\resultdef{gapd/sunflower_D_gapd_T}{mid_mask_lpips}{0.214}{}{1}
\resultdef{gapd/sunflower_D_gapd_T}{mid_mask_psnr}{19.00}{}{1}
\resultdef{gapd/sunflower_D_gapd_T}{mid_mask_ssim}{0.655}{}{1}
\resultdef{gapd/sunflower_D_gapd_T}{mid_psnr}{26.32}{}{1}
\resultdef{gapd/sunflower_D_gapd_T}{mid_ssim}{0.861}{}{1}
\resultdef{gapd/sunflower_D_gapd_T}{n_dynamic}{12088}{}{1}
\resultdef{gapd/sunflower_D_gapd_T}{n_static}{152584}{}{1}
\resultdef{gapd/sunflower_D_gapd_T}{psnr}{26.90}{}{1}
\resultdef{gapd/sunflower_D_gapd_T}{sensor_c_neg}{0.108}{}{1}
\resultdef{gapd/sunflower_D_gapd_T}{sensor_c_pos}{0.107}{}{1}
\resultdef{gapd/sunflower_D_gapd_T}{sensor_warp_max_dev}{0.273}{}{1}
\resultdef{gapd/sunflower_D_gapd_T}{ssim}{0.866}{}{1}
\resultdef{gapd/sunflower_D_gapd_T}{train_minutes}{91}{}{1}
\resultdef{gapd/sunflower_D_gapd_TL}{iter_ms_p50}{236}{}{1}
\resultdef{gapd/sunflower_D_gapd_TL}{iter_ms_p95}{277}{}{1}
\resultdef{gapd/sunflower_D_gapd_TL}{lpips}{0.113}{}{1}
\resultdef{gapd/sunflower_D_gapd_TL}{mask_lpips}{0.228}{}{1}
\resultdef{gapd/sunflower_D_gapd_TL}{mask_psnr}{18.63}{}{1}
\resultdef{gapd/sunflower_D_gapd_TL}{mask_ssim}{0.634}{}{1}
\resultdef{gapd/sunflower_D_gapd_TL}{mid_lpips}{0.135}{}{1}
\resultdef{gapd/sunflower_D_gapd_TL}{mid_mask_lpips}{0.266}{}{1}
\resultdef{gapd/sunflower_D_gapd_TL}{mid_mask_psnr}{18.16}{}{1}
\resultdef{gapd/sunflower_D_gapd_TL}{mid_mask_ssim}{0.627}{}{1}
\resultdef{gapd/sunflower_D_gapd_TL}{mid_psnr}{25.40}{}{1}
\resultdef{gapd/sunflower_D_gapd_TL}{mid_ssim}{0.844}{}{1}
\resultdef{gapd/sunflower_D_gapd_TL}{n_dynamic}{21880}{}{1}
\resultdef{gapd/sunflower_D_gapd_TL}{n_static}{372372}{}{1}
\resultdef{gapd/sunflower_D_gapd_TL}{psnr}{26.07}{}{1}
\resultdef{gapd/sunflower_D_gapd_TL}{sensor_c_neg}{0.107}{}{1}
\resultdef{gapd/sunflower_D_gapd_TL}{sensor_c_pos}{0.107}{}{1}
\resultdef{gapd/sunflower_D_gapd_TL}{sensor_warp_max_dev}{0.276}{}{1}
\resultdef{gapd/sunflower_D_gapd_TL}{ssim}{0.851}{}{1}
\resultdef{gapd/sunflower_D_gapd_TL}{train_minutes}{102}{}{1}
\resultdef{gflow/bird_C_gflow_ctl}{iter_ms_p50}{171}{}{1}
\resultdef{gflow/bird_C_gflow_ctl}{iter_ms_p95}{209}{}{1}
\resultdef{gflow/bird_C_gflow_ctl}{lpips}{0.058}{}{1}
\resultdef{gflow/bird_C_gflow_ctl}{mask_lpips}{0.124}{}{1}
\resultdef{gflow/bird_C_gflow_ctl}{mask_psnr}{25.91}{}{1}
\resultdef{gflow/bird_C_gflow_ctl}{mask_ssim}{0.740}{}{1}
\resultdef{gflow/bird_C_gflow_ctl}{mid_lpips}{0.067}{}{1}
\resultdef{gflow/bird_C_gflow_ctl}{mid_mask_lpips}{0.151}{}{1}
\resultdef{gflow/bird_C_gflow_ctl}{mid_mask_psnr}{24.40}{}{1}
\resultdef{gflow/bird_C_gflow_ctl}{mid_mask_ssim}{0.714}{}{1}
\resultdef{gflow/bird_C_gflow_ctl}{mid_psnr}{31.56}{}{1}
\resultdef{gflow/bird_C_gflow_ctl}{mid_ssim}{0.893}{}{1}
\resultdef{gflow/bird_C_gflow_ctl}{n_dynamic}{50329}{}{1}
\resultdef{gflow/bird_C_gflow_ctl}{n_static}{56762}{}{1}
\resultdef{gflow/bird_C_gflow_ctl}{psnr}{32.70}{}{1}
\resultdef{gflow/bird_C_gflow_ctl}{sensor_c_neg}{0.104}{}{1}
\resultdef{gflow/bird_C_gflow_ctl}{sensor_c_pos}{0.102}{}{1}
\resultdef{gflow/bird_C_gflow_ctl}{sensor_warp_max_dev}{0.253}{}{1}
\resultdef{gflow/bird_C_gflow_ctl}{ssim}{0.898}{}{1}
\resultdef{gflow/bird_C_gflow_ctl}{train_minutes}{75}{}{1}
\resultdef{gflow/bird_C_gflowsmoke_G1}{iter_ms_p50}{13}{}{1}
\resultdef{gflow/bird_C_gflowsmoke_G1}{iter_ms_p95}{317}{}{1}
\resultdef{gflow/bird_C_gflowsmoke_G1}{lpips}{0.103}{}{1}
\resultdef{gflow/bird_C_gflowsmoke_G1}{mask_lpips}{0.236}{}{1}
\resultdef{gflow/bird_C_gflowsmoke_G1}{mask_psnr}{23.89}{}{1}
\resultdef{gflow/bird_C_gflowsmoke_G1}{mask_ssim}{0.743}{}{1}
\resultdef{gflow/bird_C_gflowsmoke_G1}{mid_lpips}{0.109}{}{1}
\resultdef{gflow/bird_C_gflowsmoke_G1}{mid_mask_lpips}{0.257}{}{1}
\resultdef{gflow/bird_C_gflowsmoke_G1}{mid_mask_psnr}{22.72}{}{1}
\resultdef{gflow/bird_C_gflowsmoke_G1}{mid_mask_ssim}{0.728}{}{1}
\resultdef{gflow/bird_C_gflowsmoke_G1}{mid_psnr}{29.13}{}{1}
\resultdef{gflow/bird_C_gflowsmoke_G1}{mid_ssim}{0.884}{}{1}
\resultdef{gflow/bird_C_gflowsmoke_G1}{n_dynamic}{26017}{}{1}
\resultdef{gflow/bird_C_gflowsmoke_G1}{n_static}{53663}{}{1}
\resultdef{gflow/bird_C_gflowsmoke_G1}{psnr}{29.83}{}{1}
\resultdef{gflow/bird_C_gflowsmoke_G1}{sensor_c_neg}{0.149}{}{1}
\resultdef{gflow/bird_C_gflowsmoke_G1}{sensor_c_pos}{0.149}{}{1}
\resultdef{gflow/bird_C_gflowsmoke_G1}{sensor_warp_max_dev}{0.000}{}{1}
\resultdef{gflow/bird_C_gflowsmoke_G1}{ssim}{0.886}{}{1}
\resultdef{gflow/bird_C_gflowsmoke_G1}{train_minutes}{6}{}{1}
\resultdef{gflow/bird_C_gflowsmoke_G1n}{iter_ms_p50}{21}{}{1}
\resultdef{gflow/bird_C_gflowsmoke_G1n}{iter_ms_p95}{487}{}{1}
\resultdef{gflow/bird_C_gflowsmoke_G1n}{lpips}{0.097}{}{1}
\resultdef{gflow/bird_C_gflowsmoke_G1n}{mask_lpips}{0.235}{}{1}
\resultdef{gflow/bird_C_gflowsmoke_G1n}{mask_psnr}{23.94}{}{1}
\resultdef{gflow/bird_C_gflowsmoke_G1n}{mask_ssim}{0.744}{}{1}
\resultdef{gflow/bird_C_gflowsmoke_G1n}{mid_lpips}{0.104}{}{1}
\resultdef{gflow/bird_C_gflowsmoke_G1n}{mid_mask_lpips}{0.258}{}{1}
\resultdef{gflow/bird_C_gflowsmoke_G1n}{mid_mask_psnr}{22.75}{}{1}
\resultdef{gflow/bird_C_gflowsmoke_G1n}{mid_mask_ssim}{0.731}{}{1}
\resultdef{gflow/bird_C_gflowsmoke_G1n}{mid_psnr}{29.72}{}{1}
\resultdef{gflow/bird_C_gflowsmoke_G1n}{mid_ssim}{0.890}{}{1}
\resultdef{gflow/bird_C_gflowsmoke_G1n}{n_dynamic}{29918}{}{1}
\resultdef{gflow/bird_C_gflowsmoke_G1n}{n_static}{50404}{}{1}
\resultdef{gflow/bird_C_gflowsmoke_G1n}{psnr}{30.60}{}{1}
\resultdef{gflow/bird_C_gflowsmoke_G1n}{sensor_c_neg}{0.149}{}{1}
\resultdef{gflow/bird_C_gflowsmoke_G1n}{sensor_c_pos}{0.149}{}{1}
\resultdef{gflow/bird_C_gflowsmoke_G1n}{sensor_warp_max_dev}{0.000}{}{1}
\resultdef{gflow/bird_C_gflowsmoke_G1n}{ssim}{0.892}{}{1}
\resultdef{gflow/bird_C_gflowsmoke_G1n}{train_minutes}{9}{}{1}
\resultdef{gflow/bird_C_gflowsmoke_ctl}{iter_ms_p50}{15}{}{1}
\resultdef{gflow/bird_C_gflowsmoke_ctl}{iter_ms_p95}{199}{}{1}
\resultdef{gflow/bird_C_gflowsmoke_ctl}{lpips}{0.095}{}{1}
\resultdef{gflow/bird_C_gflowsmoke_ctl}{mask_lpips}{0.234}{}{1}
\resultdef{gflow/bird_C_gflowsmoke_ctl}{mask_psnr}{23.94}{}{1}
\resultdef{gflow/bird_C_gflowsmoke_ctl}{mask_ssim}{0.747}{}{1}
\resultdef{gflow/bird_C_gflowsmoke_ctl}{mid_lpips}{0.102}{}{1}
\resultdef{gflow/bird_C_gflowsmoke_ctl}{mid_mask_lpips}{0.258}{}{1}
\resultdef{gflow/bird_C_gflowsmoke_ctl}{mid_mask_psnr}{22.72}{}{1}
\resultdef{gflow/bird_C_gflowsmoke_ctl}{mid_mask_ssim}{0.732}{}{1}
\resultdef{gflow/bird_C_gflowsmoke_ctl}{mid_psnr}{29.90}{}{1}
\resultdef{gflow/bird_C_gflowsmoke_ctl}{mid_ssim}{0.891}{}{1}
\resultdef{gflow/bird_C_gflowsmoke_ctl}{n_dynamic}{26884}{}{1}
\resultdef{gflow/bird_C_gflowsmoke_ctl}{n_static}{55268}{}{1}
\resultdef{gflow/bird_C_gflowsmoke_ctl}{psnr}{30.76}{}{1}
\resultdef{gflow/bird_C_gflowsmoke_ctl}{sensor_c_neg}{0.149}{}{1}
\resultdef{gflow/bird_C_gflowsmoke_ctl}{sensor_c_pos}{0.149}{}{1}
\resultdef{gflow/bird_C_gflowsmoke_ctl}{sensor_warp_max_dev}{0.000}{}{1}
\resultdef{gflow/bird_C_gflowsmoke_ctl}{ssim}{0.894}{}{1}
\resultdef{gflow/bird_C_gflowsmoke_ctl}{train_minutes}{4}{}{1}
\resultdef{gflow/jeep_posefix_C_gflow_ctl_k100}{iter_ms_p50}{183}{}{1}
\resultdef{gflow/jeep_posefix_C_gflow_ctl_k100}{iter_ms_p95}{219}{}{1}
\resultdef{gflow/jeep_posefix_C_gflow_ctl_k100}{lpips}{0.048}{}{1}
\resultdef{gflow/jeep_posefix_C_gflow_ctl_k100}{mask_lpips}{0.099}{}{1}
\resultdef{gflow/jeep_posefix_C_gflow_ctl_k100}{mask_psnr}{26.01}{}{1}
\resultdef{gflow/jeep_posefix_C_gflow_ctl_k100}{mask_ssim}{0.750}{}{1}
\resultdef{gflow/jeep_posefix_C_gflow_ctl_k100}{mid_lpips}{0.052}{}{1}
\resultdef{gflow/jeep_posefix_C_gflow_ctl_k100}{mid_mask_lpips}{0.107}{}{1}
\resultdef{gflow/jeep_posefix_C_gflow_ctl_k100}{mid_mask_psnr}{25.45}{}{1}
\resultdef{gflow/jeep_posefix_C_gflow_ctl_k100}{mid_mask_ssim}{0.730}{}{1}
\resultdef{gflow/jeep_posefix_C_gflow_ctl_k100}{mid_psnr}{30.60}{}{1}
\resultdef{gflow/jeep_posefix_C_gflow_ctl_k100}{mid_ssim}{0.881}{}{1}
\resultdef{gflow/jeep_posefix_C_gflow_ctl_k100}{n_dynamic}{34285}{}{1}
\resultdef{gflow/jeep_posefix_C_gflow_ctl_k100}{n_static}{74094}{}{1}
\resultdef{gflow/jeep_posefix_C_gflow_ctl_k100}{psnr}{31.17}{}{1}
\resultdef{gflow/jeep_posefix_C_gflow_ctl_k100}{sensor_c_neg}{0.108}{}{1}
\resultdef{gflow/jeep_posefix_C_gflow_ctl_k100}{sensor_c_pos}{0.107}{}{1}
\resultdef{gflow/jeep_posefix_C_gflow_ctl_k100}{sensor_warp_max_dev}{0.259}{}{1}
\resultdef{gflow/jeep_posefix_C_gflow_ctl_k100}{ssim}{0.886}{}{1}
\resultdef{gflow/jeep_posefix_C_gflow_ctl_k100}{train_minutes}{80}{}{1}
\resultdef{gradrast/bird_C_binned10ms}{iter_ms_p50}{125}{}{1}
\resultdef{gradrast/bird_C_binned10ms}{iter_ms_p95}{215}{}{1}
\resultdef{gradrast/bird_C_binned10ms}{lpips}{0.065}{}{1}
\resultdef{gradrast/bird_C_binned10ms}{mask_lpips}{0.141}{}{1}
\resultdef{gradrast/bird_C_binned10ms}{mask_psnr}{25.10}{}{1}
\resultdef{gradrast/bird_C_binned10ms}{mask_ssim}{0.735}{}{1}
\resultdef{gradrast/bird_C_binned10ms}{mid_lpips}{0.077}{}{1}
\resultdef{gradrast/bird_C_binned10ms}{mid_mask_lpips}{0.175}{}{1}
\resultdef{gradrast/bird_C_binned10ms}{mid_mask_psnr}{23.52}{}{1}
\resultdef{gradrast/bird_C_binned10ms}{mid_mask_ssim}{0.713}{}{1}
\resultdef{gradrast/bird_C_binned10ms}{mid_psnr}{30.40}{}{1}
\resultdef{gradrast/bird_C_binned10ms}{mid_ssim}{0.889}{}{1}
\resultdef{gradrast/bird_C_binned10ms}{n_dynamic}{42789}{}{1}
\resultdef{gradrast/bird_C_binned10ms}{n_static}{64662}{}{1}
\resultdef{gradrast/bird_C_binned10ms}{psnr}{31.62}{}{1}
\resultdef{gradrast/bird_C_binned10ms}{ssim}{0.894}{}{1}
\resultdef{gradrast/bird_C_binned10ms}{train_minutes}{57}{}{1}
\resultdef{gradrast/bird_C_binned25ms}{iter_ms_p50}{94}{}{1}
\resultdef{gradrast/bird_C_binned25ms}{iter_ms_p95}{190}{}{1}
\resultdef{gradrast/bird_C_binned25ms}{lpips}{0.065}{}{1}
\resultdef{gradrast/bird_C_binned25ms}{mask_lpips}{0.142}{}{1}
\resultdef{gradrast/bird_C_binned25ms}{mask_psnr}{24.98}{}{1}
\resultdef{gradrast/bird_C_binned25ms}{mask_ssim}{0.736}{}{1}
\resultdef{gradrast/bird_C_binned25ms}{mid_lpips}{0.077}{}{1}
\resultdef{gradrast/bird_C_binned25ms}{mid_mask_lpips}{0.177}{}{1}
\resultdef{gradrast/bird_C_binned25ms}{mid_mask_psnr}{23.45}{}{1}
\resultdef{gradrast/bird_C_binned25ms}{mid_mask_ssim}{0.713}{}{1}
\resultdef{gradrast/bird_C_binned25ms}{mid_psnr}{30.37}{}{1}
\resultdef{gradrast/bird_C_binned25ms}{mid_ssim}{0.889}{}{1}
\resultdef{gradrast/bird_C_binned25ms}{n_dynamic}{58393}{}{1}
\resultdef{gradrast/bird_C_binned25ms}{n_static}{61036}{}{1}
\resultdef{gradrast/bird_C_binned25ms}{psnr}{31.65}{}{1}
\resultdef{gradrast/bird_C_binned25ms}{ssim}{0.895}{}{1}
\resultdef{gradrast/bird_C_binned25ms}{train_minutes}{49}{}{1}
\resultdef{gradrast/bird_C_binned50ms}{iter_ms_p50}{57}{}{1}
\resultdef{gradrast/bird_C_binned50ms}{iter_ms_p95}{113}{}{1}
\resultdef{gradrast/bird_C_binned50ms}{lpips}{0.064}{}{1}
\resultdef{gradrast/bird_C_binned50ms}{mask_lpips}{0.141}{}{1}
\resultdef{gradrast/bird_C_binned50ms}{mask_psnr}{25.03}{}{1}
\resultdef{gradrast/bird_C_binned50ms}{mask_ssim}{0.737}{}{1}
\resultdef{gradrast/bird_C_binned50ms}{mid_lpips}{0.076}{}{1}
\resultdef{gradrast/bird_C_binned50ms}{mid_mask_lpips}{0.176}{}{1}
\resultdef{gradrast/bird_C_binned50ms}{mid_mask_psnr}{23.48}{}{1}
\resultdef{gradrast/bird_C_binned50ms}{mid_mask_ssim}{0.715}{}{1}
\resultdef{gradrast/bird_C_binned50ms}{mid_psnr}{30.55}{}{1}
\resultdef{gradrast/bird_C_binned50ms}{mid_ssim}{0.891}{}{1}
\resultdef{gradrast/bird_C_binned50ms}{n_dynamic}{46412}{}{1}
\resultdef{gradrast/bird_C_binned50ms}{n_static}{61931}{}{1}
\resultdef{gradrast/bird_C_binned50ms}{psnr}{31.79}{}{1}
\resultdef{gradrast/bird_C_binned50ms}{ssim}{0.896}{}{1}
\resultdef{gradrast/bird_C_binned50ms}{train_minutes}{30}{}{1}
\resultdef{gradrast/bird_C_binned5ms}{iter_ms_p50}{311}{}{1}
\resultdef{gradrast/bird_C_binned5ms}{iter_ms_p95}{365}{}{1}
\resultdef{gradrast/bird_C_binned5ms}{lpips}{0.064}{}{1}
\resultdef{gradrast/bird_C_binned5ms}{mask_lpips}{0.140}{}{1}
\resultdef{gradrast/bird_C_binned5ms}{mask_psnr}{25.05}{}{1}
\resultdef{gradrast/bird_C_binned5ms}{mask_ssim}{0.736}{}{1}
\resultdef{gradrast/bird_C_binned5ms}{mid_lpips}{0.075}{}{1}
\resultdef{gradrast/bird_C_binned5ms}{mid_mask_lpips}{0.172}{}{1}
\resultdef{gradrast/bird_C_binned5ms}{mid_mask_psnr}{23.60}{}{1}
\resultdef{gradrast/bird_C_binned5ms}{mid_mask_ssim}{0.716}{}{1}
\resultdef{gradrast/bird_C_binned5ms}{mid_psnr}{30.56}{}{1}
\resultdef{gradrast/bird_C_binned5ms}{mid_ssim}{0.890}{}{1}
\resultdef{gradrast/bird_C_binned5ms}{n_dynamic}{58159}{}{1}
\resultdef{gradrast/bird_C_binned5ms}{n_static}{70552}{}{1}
\resultdef{gradrast/bird_C_binned5ms}{psnr}{31.73}{}{1}
\resultdef{gradrast/bird_C_binned5ms}{ssim}{0.895}{}{1}
\resultdef{gradrast/bird_C_binned5ms}{train_minutes}{134}{}{1}
\resultdef{gradrast/bird_C_fixedC-learned}{iter_ms_p50}{152}{}{1}
\resultdef{gradrast/bird_C_fixedC-learned}{iter_ms_p95}{286}{}{1}
\resultdef{gradrast/bird_C_fixedC-learned}{lpips}{0.073}{}{1}
\resultdef{gradrast/bird_C_fixedC-learned}{mask_lpips}{0.155}{}{1}
\resultdef{gradrast/bird_C_fixedC-learned}{mask_psnr}{24.77}{}{1}
\resultdef{gradrast/bird_C_fixedC-learned}{mask_ssim}{0.741}{}{1}
\resultdef{gradrast/bird_C_fixedC-learned}{mid_lpips}{0.084}{}{1}
\resultdef{gradrast/bird_C_fixedC-learned}{mid_mask_lpips}{0.187}{}{1}
\resultdef{gradrast/bird_C_fixedC-learned}{mid_mask_psnr}{23.33}{}{1}
\resultdef{gradrast/bird_C_fixedC-learned}{mid_mask_ssim}{0.721}{}{1}
\resultdef{gradrast/bird_C_fixedC-learned}{mid_psnr}{30.06}{}{1}
\resultdef{gradrast/bird_C_fixedC-learned}{mid_ssim}{0.889}{}{1}
\resultdef{gradrast/bird_C_fixedC-learned}{n_dynamic}{44191}{}{1}
\resultdef{gradrast/bird_C_fixedC-learned}{n_static}{61485}{}{1}
\resultdef{gradrast/bird_C_fixedC-learned}{psnr}{31.22}{}{1}
\resultdef{gradrast/bird_C_fixedC-learned}{ssim}{0.894}{}{1}
\resultdef{gradrast/bird_C_fixedC-learned}{train_minutes}{77}{}{1}
\resultdef{gradrast/bird_C_knots5}{iter_ms_p50}{171}{}{1}
\resultdef{gradrast/bird_C_knots5}{iter_ms_p95}{295}{}{1}
\resultdef{gradrast/bird_C_knots5}{lpips}{0.065}{}{1}
\resultdef{gradrast/bird_C_knots5}{mask_lpips}{0.132}{}{1}
\resultdef{gradrast/bird_C_knots5}{mask_psnr}{25.85}{}{1}
\resultdef{gradrast/bird_C_knots5}{mask_ssim}{0.751}{}{1}
\resultdef{gradrast/bird_C_knots5}{mid_lpips}{0.073}{}{1}
\resultdef{gradrast/bird_C_knots5}{mid_mask_lpips}{0.154}{}{1}
\resultdef{gradrast/bird_C_knots5}{mid_mask_psnr}{24.49}{}{1}
\resultdef{gradrast/bird_C_knots5}{mid_mask_ssim}{0.729}{}{1}
\resultdef{gradrast/bird_C_knots5}{mid_psnr}{31.02}{}{1}
\resultdef{gradrast/bird_C_knots5}{mid_ssim}{0.890}{}{1}
\resultdef{gradrast/bird_C_knots5}{n_dynamic}{44631}{}{1}
\resultdef{gradrast/bird_C_knots5}{n_static}{80618}{}{1}
\resultdef{gradrast/bird_C_knots5}{psnr}{32.11}{}{1}
\resultdef{gradrast/bird_C_knots5}{ssim}{0.895}{}{1}
\resultdef{gradrast/bird_C_knots5}{train_minutes}{80}{}{1}
\resultdef{gradrast/bird_C_route-U2ctrl}{iter_ms_p50}{106}{41}{2}
\resultdef{gradrast/bird_C_route-U2ctrl}{iter_ms_p95}{204}{125}{2}
\resultdef{gradrast/bird_C_route-U2ctrl}{lpips}{0.062}{0.002}{2}
\resultdef{gradrast/bird_C_route-U2ctrl}{mask_lpips}{0.130}{0.005}{2}
\resultdef{gradrast/bird_C_route-U2ctrl}{mask_psnr}{25.99}{0.13}{2}
\resultdef{gradrast/bird_C_route-U2ctrl}{mask_ssim}{0.755}{0.000}{2}
\resultdef{gradrast/bird_C_route-U2ctrl}{mid_lpips}{0.070}{0.002}{2}
\resultdef{gradrast/bird_C_route-U2ctrl}{mid_mask_lpips}{0.154}{0.005}{2}
\resultdef{gradrast/bird_C_route-U2ctrl}{mid_mask_psnr}{24.58}{0.03}{2}
\resultdef{gradrast/bird_C_route-U2ctrl}{mid_mask_ssim}{0.735}{0.001}{2}
\resultdef{gradrast/bird_C_route-U2ctrl}{mid_psnr}{31.29}{0.03}{2}
\resultdef{gradrast/bird_C_route-U2ctrl}{mid_ssim}{0.894}{0.001}{2}
\resultdef{gradrast/bird_C_route-U2ctrl}{n_dynamic}{40786}{941}{2}
\resultdef{gradrast/bird_C_route-U2ctrl}{n_static}{65791}{15382}{2}
\resultdef{gradrast/bird_C_route-U2ctrl}{psnr}{32.36}{0.03}{2}
\resultdef{gradrast/bird_C_route-U2ctrl}{ssim}{0.898}{0.001}{2}
\resultdef{gradrast/bird_C_route-U2ctrl}{train_minutes}{52}{20}{2}
\resultdef{gradrast/bird_C_route-color}{iter_ms_p50}{79}{2}{2}
\resultdef{gradrast/bird_C_route-color}{iter_ms_p95}{116}{1}{2}
\resultdef{gradrast/bird_C_route-color}{lpips}{0.068}{0.000}{2}
\resultdef{gradrast/bird_C_route-color}{mask_lpips}{0.142}{0.002}{2}
\resultdef{gradrast/bird_C_route-color}{mask_psnr}{25.52}{0.19}{2}
\resultdef{gradrast/bird_C_route-color}{mask_ssim}{0.749}{0.002}{2}
\resultdef{gradrast/bird_C_route-color}{mid_lpips}{0.075}{0.001}{2}
\resultdef{gradrast/bird_C_route-color}{mid_mask_lpips}{0.166}{0.002}{2}
\resultdef{gradrast/bird_C_route-color}{mid_mask_psnr}{24.13}{0.10}{2}
\resultdef{gradrast/bird_C_route-color}{mid_mask_ssim}{0.730}{0.002}{2}
\resultdef{gradrast/bird_C_route-color}{mid_psnr}{30.77}{0.16}{2}
\resultdef{gradrast/bird_C_route-color}{mid_ssim}{0.891}{0.001}{2}
\resultdef{gradrast/bird_C_route-color}{n_dynamic}{57637}{25167}{2}
\resultdef{gradrast/bird_C_route-color}{n_static}{77268}{8516}{2}
\resultdef{gradrast/bird_C_route-color}{psnr}{31.79}{0.17}{2}
\resultdef{gradrast/bird_C_route-color}{ssim}{0.895}{0.001}{2}
\resultdef{gradrast/bird_C_route-color}{train_minutes}{36}{2}{2}
\resultdef{gradrast/bird_C_route-motion}{iter_ms_p50}{121}{36}{2}
\resultdef{gradrast/bird_C_route-motion}{iter_ms_p95}{162}{30}{2}
\resultdef{gradrast/bird_C_route-motion}{lpips}{0.069}{0.001}{2}
\resultdef{gradrast/bird_C_route-motion}{mask_lpips}{0.156}{0.001}{2}
\resultdef{gradrast/bird_C_route-motion}{mask_psnr}{24.49}{0.06}{2}
\resultdef{gradrast/bird_C_route-motion}{mask_ssim}{0.729}{0.002}{2}
\resultdef{gradrast/bird_C_route-motion}{mid_lpips}{0.079}{0.000}{2}
\resultdef{gradrast/bird_C_route-motion}{mid_mask_lpips}{0.186}{0.001}{2}
\resultdef{gradrast/bird_C_route-motion}{mid_mask_psnr}{23.21}{0.02}{2}
\resultdef{gradrast/bird_C_route-motion}{mid_mask_ssim}{0.712}{0.002}{2}
\resultdef{gradrast/bird_C_route-motion}{mid_psnr}{30.62}{0.08}{2}
\resultdef{gradrast/bird_C_route-motion}{mid_ssim}{0.891}{0.000}{2}
\resultdef{gradrast/bird_C_route-motion}{n_dynamic}{40256}{2865}{2}
\resultdef{gradrast/bird_C_route-motion}{n_static}{54462}{3989}{2}
\resultdef{gradrast/bird_C_route-motion}{psnr}{31.62}{0.07}{2}
\resultdef{gradrast/bird_C_route-motion}{ssim}{0.894}{0.000}{2}
\resultdef{gradrast/bird_C_route-motion}{train_minutes}{53}{14}{2}
\resultdef{gradrast/bird_C_route-sensorOpen}{iter_ms_p50}{159}{18}{2}
\resultdef{gradrast/bird_C_route-sensorOpen}{iter_ms_p95}{199}{19}{2}
\resultdef{gradrast/bird_C_route-sensorOpen}{lpips}{0.058}{0.000}{2}
\resultdef{gradrast/bird_C_route-sensorOpen}{mask_lpips}{0.122}{0.002}{2}
\resultdef{gradrast/bird_C_route-sensorOpen}{mask_psnr}{25.95}{0.10}{2}
\resultdef{gradrast/bird_C_route-sensorOpen}{mask_ssim}{0.740}{0.001}{2}
\resultdef{gradrast/bird_C_route-sensorOpen}{mid_lpips}{0.066}{0.001}{2}
\resultdef{gradrast/bird_C_route-sensorOpen}{mid_mask_lpips}{0.148}{0.004}{2}
\resultdef{gradrast/bird_C_route-sensorOpen}{mid_mask_psnr}{24.54}{0.27}{2}
\resultdef{gradrast/bird_C_route-sensorOpen}{mid_mask_ssim}{0.716}{0.002}{2}
\resultdef{gradrast/bird_C_route-sensorOpen}{mid_psnr}{31.65}{0.10}{2}
\resultdef{gradrast/bird_C_route-sensorOpen}{mid_ssim}{0.893}{0.001}{2}
\resultdef{gradrast/bird_C_route-sensorOpen}{n_dynamic}{44450}{5503}{2}
\resultdef{gradrast/bird_C_route-sensorOpen}{n_static}{64558}{6570}{2}
\resultdef{gradrast/bird_C_route-sensorOpen}{psnr}{32.74}{0.02}{2}
\resultdef{gradrast/bird_C_route-sensorOpen}{sensor_c_neg}{0.104}{0.000}{2}
\resultdef{gradrast/bird_C_route-sensorOpen}{sensor_c_pos}{0.102}{0.000}{2}
\resultdef{gradrast/bird_C_route-sensorOpen}{sensor_warp_max_dev}{0.253}{0.001}{2}
\resultdef{gradrast/bird_C_route-sensorOpen}{ssim}{0.898}{0.001}{2}
\resultdef{gradrast/bird_C_route-sensorOpen}{train_minutes}{70}{8}{2}
\resultdef{gradrast/bird_C_route-sensorOpen-drop0}{iter_ms_p50}{222}{}{1}
\resultdef{gradrast/bird_C_route-sensorOpen-drop0}{iter_ms_p95}{268}{}{1}
\resultdef{gradrast/bird_C_route-sensorOpen-drop0}{lpips}{0.054}{}{1}
\resultdef{gradrast/bird_C_route-sensorOpen-drop0}{mask_lpips}{0.113}{}{1}
\resultdef{gradrast/bird_C_route-sensorOpen-drop0}{mask_psnr}{26.79}{}{1}
\resultdef{gradrast/bird_C_route-sensorOpen-drop0}{mask_ssim}{0.756}{}{1}
\resultdef{gradrast/bird_C_route-sensorOpen-drop0}{mid_lpips}{0.062}{}{1}
\resultdef{gradrast/bird_C_route-sensorOpen-drop0}{mid_mask_lpips}{0.134}{}{1}
\resultdef{gradrast/bird_C_route-sensorOpen-drop0}{mid_mask_psnr}{25.53}{}{1}
\resultdef{gradrast/bird_C_route-sensorOpen-drop0}{mid_mask_ssim}{0.733}{}{1}
\resultdef{gradrast/bird_C_route-sensorOpen-drop0}{mid_psnr}{32.27}{}{1}
\resultdef{gradrast/bird_C_route-sensorOpen-drop0}{mid_ssim}{0.896}{}{1}
\resultdef{gradrast/bird_C_route-sensorOpen-drop0}{n_dynamic}{53589}{}{1}
\resultdef{gradrast/bird_C_route-sensorOpen-drop0}{n_static}{69847}{}{1}
\resultdef{gradrast/bird_C_route-sensorOpen-drop0}{psnr}{33.23}{}{1}
\resultdef{gradrast/bird_C_route-sensorOpen-drop0}{sensor_c_neg}{0.110}{}{1}
\resultdef{gradrast/bird_C_route-sensorOpen-drop0}{sensor_c_pos}{0.108}{}{1}
\resultdef{gradrast/bird_C_route-sensorOpen-drop0}{sensor_warp_max_dev}{0.148}{}{1}
\resultdef{gradrast/bird_C_route-sensorOpen-drop0}{ssim}{0.900}{}{1}
\resultdef{gradrast/bird_C_route-sensorOpen-drop0}{train_minutes}{98}{}{1}
\resultdef{gradrast/bird_C_route-tl}{iter_ms_p50}{78}{1}{2}
\resultdef{gradrast/bird_C_route-tl}{iter_ms_p95}{117}{0}{2}
\resultdef{gradrast/bird_C_route-tl}{lpips}{0.064}{0.000}{2}
\resultdef{gradrast/bird_C_route-tl}{mask_lpips}{0.136}{0.000}{2}
\resultdef{gradrast/bird_C_route-tl}{mask_psnr}{25.73}{0.05}{2}
\resultdef{gradrast/bird_C_route-tl}{mask_ssim}{0.750}{0.001}{2}
\resultdef{gradrast/bird_C_route-tl}{mid_lpips}{0.072}{0.001}{2}
\resultdef{gradrast/bird_C_route-tl}{mid_mask_lpips}{0.164}{0.000}{2}
\resultdef{gradrast/bird_C_route-tl}{mid_mask_psnr}{24.22}{0.03}{2}
\resultdef{gradrast/bird_C_route-tl}{mid_mask_ssim}{0.727}{0.000}{2}
\resultdef{gradrast/bird_C_route-tl}{mid_psnr}{31.14}{0.06}{2}
\resultdef{gradrast/bird_C_route-tl}{mid_ssim}{0.893}{0.001}{2}
\resultdef{gradrast/bird_C_route-tl}{n_dynamic}{56138}{7872}{2}
\resultdef{gradrast/bird_C_route-tl}{n_static}{66554}{11122}{2}
\resultdef{gradrast/bird_C_route-tl}{psnr}{32.29}{0.07}{2}
\resultdef{gradrast/bird_C_route-tl}{ssim}{0.898}{0.001}{2}
\resultdef{gradrast/bird_C_route-tl}{train_minutes}{37}{1}{2}
\resultdef{gradrast/bird_C_sensor-cmap}{iter_ms_p50}{273}{}{1}
\resultdef{gradrast/bird_C_sensor-cmap}{iter_ms_p95}{568}{}{1}
\resultdef{gradrast/bird_C_sensor-cmap}{lpips}{0.057}{}{1}
\resultdef{gradrast/bird_C_sensor-cmap}{mask_lpips}{0.121}{}{1}
\resultdef{gradrast/bird_C_sensor-cmap}{mask_psnr}{25.95}{}{1}
\resultdef{gradrast/bird_C_sensor-cmap}{mask_ssim}{0.738}{}{1}
\resultdef{gradrast/bird_C_sensor-cmap}{mid_lpips}{0.066}{}{1}
\resultdef{gradrast/bird_C_sensor-cmap}{mid_mask_lpips}{0.146}{}{1}
\resultdef{gradrast/bird_C_sensor-cmap}{mid_mask_psnr}{24.64}{}{1}
\resultdef{gradrast/bird_C_sensor-cmap}{mid_mask_ssim}{0.712}{}{1}
\resultdef{gradrast/bird_C_sensor-cmap}{mid_psnr}{31.57}{}{1}
\resultdef{gradrast/bird_C_sensor-cmap}{mid_ssim}{0.892}{}{1}
\resultdef{gradrast/bird_C_sensor-cmap}{n_dynamic}{61753}{}{1}
\resultdef{gradrast/bird_C_sensor-cmap}{n_static}{50865}{}{1}
\resultdef{gradrast/bird_C_sensor-cmap}{psnr}{32.62}{}{1}
\resultdef{gradrast/bird_C_sensor-cmap}{sensor_c_neg}{0.101}{}{1}
\resultdef{gradrast/bird_C_sensor-cmap}{sensor_c_pos}{0.099}{}{1}
\resultdef{gradrast/bird_C_sensor-cmap}{sensor_c_pos_cv}{0.061}{}{1}
\resultdef{gradrast/bird_C_sensor-cmap}{sensor_warp_max_dev}{0.274}{}{1}
\resultdef{gradrast/bird_C_sensor-cmap}{ssim}{0.896}{}{1}
\resultdef{gradrast/bird_C_sensor-cmap}{train_minutes}{143}{}{1}
\resultdef{gradrast/bird_C_sensorOpen-nH3}{iter_ms_p50}{354}{}{1}
\resultdef{gradrast/bird_C_sensorOpen-nH3}{iter_ms_p95}{528}{}{1}
\resultdef{gradrast/bird_C_sensorOpen-nH3}{lpips}{0.057}{}{1}
\resultdef{gradrast/bird_C_sensorOpen-nH3}{mask_lpips}{0.121}{}{1}
\resultdef{gradrast/bird_C_sensorOpen-nH3}{mask_psnr}{25.98}{}{1}
\resultdef{gradrast/bird_C_sensorOpen-nH3}{mask_ssim}{0.739}{}{1}
\resultdef{gradrast/bird_C_sensorOpen-nH3}{mid_lpips}{0.066}{}{1}
\resultdef{gradrast/bird_C_sensorOpen-nH3}{mid_mask_lpips}{0.145}{}{1}
\resultdef{gradrast/bird_C_sensorOpen-nH3}{mid_mask_psnr}{24.59}{}{1}
\resultdef{gradrast/bird_C_sensorOpen-nH3}{mid_mask_ssim}{0.714}{}{1}
\resultdef{gradrast/bird_C_sensorOpen-nH3}{mid_psnr}{31.67}{}{1}
\resultdef{gradrast/bird_C_sensorOpen-nH3}{mid_ssim}{0.893}{}{1}
\resultdef{gradrast/bird_C_sensorOpen-nH3}{n_dynamic}{51983}{}{1}
\resultdef{gradrast/bird_C_sensorOpen-nH3}{n_static}{71268}{}{1}
\resultdef{gradrast/bird_C_sensorOpen-nH3}{psnr}{32.76}{}{1}
\resultdef{gradrast/bird_C_sensorOpen-nH3}{sensor_c_neg}{0.105}{}{1}
\resultdef{gradrast/bird_C_sensorOpen-nH3}{sensor_c_pos}{0.102}{}{1}
\resultdef{gradrast/bird_C_sensorOpen-nH3}{sensor_warp_max_dev}{0.253}{}{1}
\resultdef{gradrast/bird_C_sensorOpen-nH3}{ssim}{0.898}{}{1}
\resultdef{gradrast/bird_C_sensorOpen-nH3}{train_minutes}{159}{}{1}
\resultdef{gradrast/bird_D_binned10ms}{iter_ms_p50}{214}{}{1}
\resultdef{gradrast/bird_D_binned10ms}{iter_ms_p95}{360}{}{1}
\resultdef{gradrast/bird_D_binned10ms}{lpips}{0.101}{}{1}
\resultdef{gradrast/bird_D_binned10ms}{mask_lpips}{0.218}{}{1}
\resultdef{gradrast/bird_D_binned10ms}{mask_psnr}{22.45}{}{1}
\resultdef{gradrast/bird_D_binned10ms}{mask_ssim}{0.688}{}{1}
\resultdef{gradrast/bird_D_binned10ms}{mid_lpips}{0.124}{}{1}
\resultdef{gradrast/bird_D_binned10ms}{mid_mask_lpips}{0.264}{}{1}
\resultdef{gradrast/bird_D_binned10ms}{mid_mask_psnr}{21.66}{}{1}
\resultdef{gradrast/bird_D_binned10ms}{mid_mask_ssim}{0.693}{}{1}
\resultdef{gradrast/bird_D_binned10ms}{mid_psnr}{27.25}{}{1}
\resultdef{gradrast/bird_D_binned10ms}{mid_ssim}{0.864}{}{1}
\resultdef{gradrast/bird_D_binned10ms}{n_dynamic}{70565}{}{1}
\resultdef{gradrast/bird_D_binned10ms}{n_static}{97738}{}{1}
\resultdef{gradrast/bird_D_binned10ms}{psnr}{28.48}{}{1}
\resultdef{gradrast/bird_D_binned10ms}{ssim}{0.873}{}{1}
\resultdef{gradrast/bird_D_binned10ms}{train_minutes}{99}{}{1}
\resultdef{gradrast/bird_D_binned25ms}{iter_ms_p50}{90}{}{1}
\resultdef{gradrast/bird_D_binned25ms}{iter_ms_p95}{180}{}{1}
\resultdef{gradrast/bird_D_binned25ms}{lpips}{0.103}{}{1}
\resultdef{gradrast/bird_D_binned25ms}{mask_lpips}{0.222}{}{1}
\resultdef{gradrast/bird_D_binned25ms}{mask_psnr}{22.42}{}{1}
\resultdef{gradrast/bird_D_binned25ms}{mask_ssim}{0.687}{}{1}
\resultdef{gradrast/bird_D_binned25ms}{mid_lpips}{0.127}{}{1}
\resultdef{gradrast/bird_D_binned25ms}{mid_mask_lpips}{0.267}{}{1}
\resultdef{gradrast/bird_D_binned25ms}{mid_mask_psnr}{21.73}{}{1}
\resultdef{gradrast/bird_D_binned25ms}{mid_mask_ssim}{0.693}{}{1}
\resultdef{gradrast/bird_D_binned25ms}{mid_psnr}{27.18}{}{1}
\resultdef{gradrast/bird_D_binned25ms}{mid_ssim}{0.864}{}{1}
\resultdef{gradrast/bird_D_binned25ms}{n_dynamic}{65804}{}{1}
\resultdef{gradrast/bird_D_binned25ms}{n_static}{107825}{}{1}
\resultdef{gradrast/bird_D_binned25ms}{psnr}{28.42}{}{1}
\resultdef{gradrast/bird_D_binned25ms}{ssim}{0.871}{}{1}
\resultdef{gradrast/bird_D_binned25ms}{train_minutes}{47}{}{1}
\resultdef{gradrast/bird_D_binned50ms}{iter_ms_p50}{71}{}{1}
\resultdef{gradrast/bird_D_binned50ms}{iter_ms_p95}{155}{}{1}
\resultdef{gradrast/bird_D_binned50ms}{lpips}{0.102}{}{1}
\resultdef{gradrast/bird_D_binned50ms}{mask_lpips}{0.220}{}{1}
\resultdef{gradrast/bird_D_binned50ms}{mask_psnr}{22.35}{}{1}
\resultdef{gradrast/bird_D_binned50ms}{mask_ssim}{0.687}{}{1}
\resultdef{gradrast/bird_D_binned50ms}{mid_lpips}{0.124}{}{1}
\resultdef{gradrast/bird_D_binned50ms}{mid_mask_lpips}{0.259}{}{1}
\resultdef{gradrast/bird_D_binned50ms}{mid_mask_psnr}{21.71}{}{1}
\resultdef{gradrast/bird_D_binned50ms}{mid_mask_ssim}{0.692}{}{1}
\resultdef{gradrast/bird_D_binned50ms}{mid_psnr}{27.34}{}{1}
\resultdef{gradrast/bird_D_binned50ms}{mid_ssim}{0.865}{}{1}
\resultdef{gradrast/bird_D_binned50ms}{n_dynamic}{67929}{}{1}
\resultdef{gradrast/bird_D_binned50ms}{n_static}{100395}{}{1}
\resultdef{gradrast/bird_D_binned50ms}{psnr}{28.33}{}{1}
\resultdef{gradrast/bird_D_binned50ms}{ssim}{0.872}{}{1}
\resultdef{gradrast/bird_D_binned50ms}{train_minutes}{37}{}{1}
\resultdef{gradrast/bird_D_binned5ms}{iter_ms_p50}{160}{}{1}
\resultdef{gradrast/bird_D_binned5ms}{iter_ms_p95}{217}{}{1}
\resultdef{gradrast/bird_D_binned5ms}{lpips}{0.103}{}{1}
\resultdef{gradrast/bird_D_binned5ms}{mask_lpips}{0.222}{}{1}
\resultdef{gradrast/bird_D_binned5ms}{mask_psnr}{22.36}{}{1}
\resultdef{gradrast/bird_D_binned5ms}{mask_ssim}{0.686}{}{1}
\resultdef{gradrast/bird_D_binned5ms}{mid_lpips}{0.127}{}{1}
\resultdef{gradrast/bird_D_binned5ms}{mid_mask_lpips}{0.262}{}{1}
\resultdef{gradrast/bird_D_binned5ms}{mid_mask_psnr}{21.69}{}{1}
\resultdef{gradrast/bird_D_binned5ms}{mid_mask_ssim}{0.693}{}{1}
\resultdef{gradrast/bird_D_binned5ms}{mid_psnr}{27.16}{}{1}
\resultdef{gradrast/bird_D_binned5ms}{mid_ssim}{0.863}{}{1}
\resultdef{gradrast/bird_D_binned5ms}{n_dynamic}{61477}{}{1}
\resultdef{gradrast/bird_D_binned5ms}{n_static}{118462}{}{1}
\resultdef{gradrast/bird_D_binned5ms}{psnr}{28.36}{}{1}
\resultdef{gradrast/bird_D_binned5ms}{ssim}{0.871}{}{1}
\resultdef{gradrast/bird_D_binned5ms}{train_minutes}{72}{}{1}
\resultdef{gradrast/bird_D_fixedC-learned}{iter_ms_p50}{182}{}{1}
\resultdef{gradrast/bird_D_fixedC-learned}{iter_ms_p95}{320}{}{1}
\resultdef{gradrast/bird_D_fixedC-learned}{lpips}{0.113}{}{1}
\resultdef{gradrast/bird_D_fixedC-learned}{mask_lpips}{0.235}{}{1}
\resultdef{gradrast/bird_D_fixedC-learned}{mask_psnr}{21.76}{}{1}
\resultdef{gradrast/bird_D_fixedC-learned}{mask_ssim}{0.693}{}{1}
\resultdef{gradrast/bird_D_fixedC-learned}{mid_lpips}{0.136}{}{1}
\resultdef{gradrast/bird_D_fixedC-learned}{mid_mask_lpips}{0.278}{}{1}
\resultdef{gradrast/bird_D_fixedC-learned}{mid_mask_psnr}{20.73}{}{1}
\resultdef{gradrast/bird_D_fixedC-learned}{mid_mask_ssim}{0.699}{}{1}
\resultdef{gradrast/bird_D_fixedC-learned}{mid_psnr}{26.37}{}{1}
\resultdef{gradrast/bird_D_fixedC-learned}{mid_ssim}{0.862}{}{1}
\resultdef{gradrast/bird_D_fixedC-learned}{n_dynamic}{57439}{}{1}
\resultdef{gradrast/bird_D_fixedC-learned}{n_static}{108729}{}{1}
\resultdef{gradrast/bird_D_fixedC-learned}{psnr}{27.69}{}{1}
\resultdef{gradrast/bird_D_fixedC-learned}{ssim}{0.869}{}{1}
\resultdef{gradrast/bird_D_fixedC-learned}{train_minutes}{88}{}{1}
\resultdef{gradrast/bird_D_knots5}{iter_ms_p50}{175}{}{1}
\resultdef{gradrast/bird_D_knots5}{iter_ms_p95}{293}{}{1}
\resultdef{gradrast/bird_D_knots5}{lpips}{0.096}{}{1}
\resultdef{gradrast/bird_D_knots5}{mask_lpips}{0.199}{}{1}
\resultdef{gradrast/bird_D_knots5}{mask_psnr}{22.97}{}{1}
\resultdef{gradrast/bird_D_knots5}{mask_ssim}{0.698}{}{1}
\resultdef{gradrast/bird_D_knots5}{mid_lpips}{0.111}{}{1}
\resultdef{gradrast/bird_D_knots5}{mid_mask_lpips}{0.228}{}{1}
\resultdef{gradrast/bird_D_knots5}{mid_mask_psnr}{22.37}{}{1}
\resultdef{gradrast/bird_D_knots5}{mid_mask_ssim}{0.705}{}{1}
\resultdef{gradrast/bird_D_knots5}{mid_psnr}{28.02}{}{1}
\resultdef{gradrast/bird_D_knots5}{mid_ssim}{0.870}{}{1}
\resultdef{gradrast/bird_D_knots5}{n_dynamic}{66222}{}{1}
\resultdef{gradrast/bird_D_knots5}{n_static}{104920}{}{1}
\resultdef{gradrast/bird_D_knots5}{psnr}{29.00}{}{1}
\resultdef{gradrast/bird_D_knots5}{ssim}{0.875}{}{1}
\resultdef{gradrast/bird_D_knots5}{train_minutes}{84}{}{1}
\resultdef{gradrast/bird_D_route-U2ctrl}{iter_ms_p50}{78}{3}{2}
\resultdef{gradrast/bird_D_route-U2ctrl}{iter_ms_p95}{143}{32}{2}
\resultdef{gradrast/bird_D_route-U2ctrl}{lpips}{0.098}{0.004}{2}
\resultdef{gradrast/bird_D_route-U2ctrl}{mask_lpips}{0.204}{0.007}{2}
\resultdef{gradrast/bird_D_route-U2ctrl}{mask_psnr}{23.13}{0.11}{2}
\resultdef{gradrast/bird_D_route-U2ctrl}{mask_ssim}{0.703}{0.000}{2}
\resultdef{gradrast/bird_D_route-U2ctrl}{mid_lpips}{0.115}{0.002}{2}
\resultdef{gradrast/bird_D_route-U2ctrl}{mid_mask_lpips}{0.236}{0.002}{2}
\resultdef{gradrast/bird_D_route-U2ctrl}{mid_mask_psnr}{22.70}{0.01}{2}
\resultdef{gradrast/bird_D_route-U2ctrl}{mid_mask_ssim}{0.711}{0.002}{2}
\resultdef{gradrast/bird_D_route-U2ctrl}{mid_psnr}{28.07}{0.08}{2}
\resultdef{gradrast/bird_D_route-U2ctrl}{mid_ssim}{0.870}{0.001}{2}
\resultdef{gradrast/bird_D_route-U2ctrl}{n_dynamic}{58912}{16209}{2}
\resultdef{gradrast/bird_D_route-U2ctrl}{n_static}{110089}{20216}{2}
\resultdef{gradrast/bird_D_route-U2ctrl}{psnr}{29.00}{0.18}{2}
\resultdef{gradrast/bird_D_route-U2ctrl}{ssim}{0.875}{0.002}{2}
\resultdef{gradrast/bird_D_route-U2ctrl}{train_minutes}{39}{0}{2}
\resultdef{gradrast/bird_D_route-color}{iter_ms_p50}{82}{2}{2}
\resultdef{gradrast/bird_D_route-color}{iter_ms_p95}{123}{4}{2}
\resultdef{gradrast/bird_D_route-color}{lpips}{0.096}{0.002}{2}
\resultdef{gradrast/bird_D_route-color}{mask_lpips}{0.203}{0.002}{2}
\resultdef{gradrast/bird_D_route-color}{mask_psnr}{22.90}{0.11}{2}
\resultdef{gradrast/bird_D_route-color}{mask_ssim}{0.703}{0.000}{2}
\resultdef{gradrast/bird_D_route-color}{mid_lpips}{0.111}{0.000}{2}
\resultdef{gradrast/bird_D_route-color}{mid_mask_lpips}{0.231}{0.006}{2}
\resultdef{gradrast/bird_D_route-color}{mid_mask_psnr}{22.13}{0.03}{2}
\resultdef{gradrast/bird_D_route-color}{mid_mask_ssim}{0.709}{0.000}{2}
\resultdef{gradrast/bird_D_route-color}{mid_psnr}{27.96}{0.07}{2}
\resultdef{gradrast/bird_D_route-color}{mid_ssim}{0.870}{0.000}{2}
\resultdef{gradrast/bird_D_route-color}{n_dynamic}{65123}{7761}{2}
\resultdef{gradrast/bird_D_route-color}{n_static}{101636}{5814}{2}
\resultdef{gradrast/bird_D_route-color}{psnr}{28.96}{0.20}{2}
\resultdef{gradrast/bird_D_route-color}{ssim}{0.875}{0.001}{2}
\resultdef{gradrast/bird_D_route-color}{train_minutes}{38}{1}{2}
\resultdef{gradrast/bird_D_route-motion}{iter_ms_p50}{92}{14}{2}
\resultdef{gradrast/bird_D_route-motion}{iter_ms_p95}{146}{9}{2}
\resultdef{gradrast/bird_D_route-motion}{lpips}{0.099}{0.001}{2}
\resultdef{gradrast/bird_D_route-motion}{mask_lpips}{0.222}{0.003}{2}
\resultdef{gradrast/bird_D_route-motion}{mask_psnr}{22.07}{0.13}{2}
\resultdef{gradrast/bird_D_route-motion}{mask_ssim}{0.686}{0.001}{2}
\resultdef{gradrast/bird_D_route-motion}{mid_lpips}{0.116}{0.000}{2}
\resultdef{gradrast/bird_D_route-motion}{mid_mask_lpips}{0.258}{0.004}{2}
\resultdef{gradrast/bird_D_route-motion}{mid_mask_psnr}{21.40}{0.12}{2}
\resultdef{gradrast/bird_D_route-motion}{mid_mask_ssim}{0.686}{0.001}{2}
\resultdef{gradrast/bird_D_route-motion}{mid_psnr}{28.05}{0.05}{2}
\resultdef{gradrast/bird_D_route-motion}{mid_ssim}{0.869}{0.001}{2}
\resultdef{gradrast/bird_D_route-motion}{n_dynamic}{45434}{4047}{2}
\resultdef{gradrast/bird_D_route-motion}{n_static}{86867}{13364}{2}
\resultdef{gradrast/bird_D_route-motion}{psnr}{29.00}{0.05}{2}
\resultdef{gradrast/bird_D_route-motion}{ssim}{0.875}{0.000}{2}
\resultdef{gradrast/bird_D_route-motion}{train_minutes}{43}{4}{2}
\resultdef{gradrast/bird_D_route-sensorOpen}{iter_ms_p50}{222}{116}{2}
\resultdef{gradrast/bird_D_route-sensorOpen}{iter_ms_p95}{369}{257}{2}
\resultdef{gradrast/bird_D_route-sensorOpen}{lpips}{0.095}{0.001}{2}
\resultdef{gradrast/bird_D_route-sensorOpen}{mask_lpips}{0.196}{0.004}{2}
\resultdef{gradrast/bird_D_route-sensorOpen}{mask_psnr}{23.29}{0.20}{2}
\resultdef{gradrast/bird_D_route-sensorOpen}{mask_ssim}{0.678}{0.004}{2}
\resultdef{gradrast/bird_D_route-sensorOpen}{mid_lpips}{0.114}{0.001}{2}
\resultdef{gradrast/bird_D_route-sensorOpen}{mid_mask_lpips}{0.228}{0.001}{2}
\resultdef{gradrast/bird_D_route-sensorOpen}{mid_mask_psnr}{23.24}{0.03}{2}
\resultdef{gradrast/bird_D_route-sensorOpen}{mid_mask_ssim}{0.686}{0.001}{2}
\resultdef{gradrast/bird_D_route-sensorOpen}{mid_psnr}{29.22}{0.06}{2}
\resultdef{gradrast/bird_D_route-sensorOpen}{mid_ssim}{0.866}{0.000}{2}
\resultdef{gradrast/bird_D_route-sensorOpen}{n_dynamic}{59772}{9312}{2}
\resultdef{gradrast/bird_D_route-sensorOpen}{n_static}{108729}{1607}{2}
\resultdef{gradrast/bird_D_route-sensorOpen}{psnr}{29.85}{0.11}{2}
\resultdef{gradrast/bird_D_route-sensorOpen}{sensor_c_neg}{0.097}{0.000}{2}
\resultdef{gradrast/bird_D_route-sensorOpen}{sensor_c_pos}{0.096}{0.000}{2}
\resultdef{gradrast/bird_D_route-sensorOpen}{sensor_warp_max_dev}{0.297}{0.004}{2}
\resultdef{gradrast/bird_D_route-sensorOpen}{ssim}{0.873}{0.000}{2}
\resultdef{gradrast/bird_D_route-sensorOpen}{train_minutes}{106}{60}{2}
\resultdef{gradrast/bird_D_route-sensorOpen-drop0}{iter_ms_p50}{223}{}{1}
\resultdef{gradrast/bird_D_route-sensorOpen-drop0}{iter_ms_p95}{268}{}{1}
\resultdef{gradrast/bird_D_route-sensorOpen-drop0}{lpips}{0.086}{}{1}
\resultdef{gradrast/bird_D_route-sensorOpen-drop0}{mask_lpips}{0.178}{}{1}
\resultdef{gradrast/bird_D_route-sensorOpen-drop0}{mask_psnr}{24.18}{}{1}
\resultdef{gradrast/bird_D_route-sensorOpen-drop0}{mask_ssim}{0.700}{}{1}
\resultdef{gradrast/bird_D_route-sensorOpen-drop0}{mid_lpips}{0.097}{}{1}
\resultdef{gradrast/bird_D_route-sensorOpen-drop0}{mid_mask_lpips}{0.204}{}{1}
\resultdef{gradrast/bird_D_route-sensorOpen-drop0}{mid_mask_psnr}{24.45}{}{1}
\resultdef{gradrast/bird_D_route-sensorOpen-drop0}{mid_mask_ssim}{0.712}{}{1}
\resultdef{gradrast/bird_D_route-sensorOpen-drop0}{mid_psnr}{30.15}{}{1}
\resultdef{gradrast/bird_D_route-sensorOpen-drop0}{mid_ssim}{0.874}{}{1}
\resultdef{gradrast/bird_D_route-sensorOpen-drop0}{n_dynamic}{55213}{}{1}
\resultdef{gradrast/bird_D_route-sensorOpen-drop0}{n_static}{109880}{}{1}
\resultdef{gradrast/bird_D_route-sensorOpen-drop0}{psnr}{30.43}{}{1}
\resultdef{gradrast/bird_D_route-sensorOpen-drop0}{sensor_c_neg}{0.104}{}{1}
\resultdef{gradrast/bird_D_route-sensorOpen-drop0}{sensor_c_pos}{0.103}{}{1}
\resultdef{gradrast/bird_D_route-sensorOpen-drop0}{sensor_warp_max_dev}{0.167}{}{1}
\resultdef{gradrast/bird_D_route-sensorOpen-drop0}{ssim}{0.878}{}{1}
\resultdef{gradrast/bird_D_route-sensorOpen-drop0}{train_minutes}{97}{}{1}
\resultdef{gradrast/bird_D_route-tl}{iter_ms_p50}{76}{0}{2}
\resultdef{gradrast/bird_D_route-tl}{iter_ms_p95}{116}{5}{2}
\resultdef{gradrast/bird_D_route-tl}{lpips}{0.096}{0.002}{2}
\resultdef{gradrast/bird_D_route-tl}{mask_lpips}{0.205}{0.004}{2}
\resultdef{gradrast/bird_D_route-tl}{mask_psnr}{22.93}{0.16}{2}
\resultdef{gradrast/bird_D_route-tl}{mask_ssim}{0.700}{0.002}{2}
\resultdef{gradrast/bird_D_route-tl}{mid_lpips}{0.111}{0.001}{2}
\resultdef{gradrast/bird_D_route-tl}{mid_mask_lpips}{0.233}{0.004}{2}
\resultdef{gradrast/bird_D_route-tl}{mid_mask_psnr}{22.35}{0.07}{2}
\resultdef{gradrast/bird_D_route-tl}{mid_mask_ssim}{0.708}{0.000}{2}
\resultdef{gradrast/bird_D_route-tl}{mid_psnr}{28.13}{0.02}{2}
\resultdef{gradrast/bird_D_route-tl}{mid_ssim}{0.871}{0.000}{2}
\resultdef{gradrast/bird_D_route-tl}{n_dynamic}{66428}{16478}{2}
\resultdef{gradrast/bird_D_route-tl}{n_static}{97320}{793}{2}
\resultdef{gradrast/bird_D_route-tl}{psnr}{29.14}{0.07}{2}
\resultdef{gradrast/bird_D_route-tl}{ssim}{0.876}{0.001}{2}
\resultdef{gradrast/bird_D_route-tl}{train_minutes}{36}{0}{2}
\resultdef{gradrast/excavator_C_binned10ms}{iter_ms_p50}{222}{}{1}
\resultdef{gradrast/excavator_C_binned10ms}{iter_ms_p95}{269}{}{1}
\resultdef{gradrast/excavator_C_binned10ms}{lpips}{0.086}{}{1}
\resultdef{gradrast/excavator_C_binned10ms}{mask_lpips}{0.120}{}{1}
\resultdef{gradrast/excavator_C_binned10ms}{mask_psnr}{25.57}{}{1}
\resultdef{gradrast/excavator_C_binned10ms}{mask_ssim}{0.771}{}{1}
\resultdef{gradrast/excavator_C_binned10ms}{mid_lpips}{0.101}{}{1}
\resultdef{gradrast/excavator_C_binned10ms}{mid_mask_lpips}{0.146}{}{1}
\resultdef{gradrast/excavator_C_binned10ms}{mid_mask_psnr}{24.29}{}{1}
\resultdef{gradrast/excavator_C_binned10ms}{mid_mask_ssim}{0.742}{}{1}
\resultdef{gradrast/excavator_C_binned10ms}{mid_psnr}{29.44}{}{1}
\resultdef{gradrast/excavator_C_binned10ms}{mid_ssim}{0.897}{}{1}
\resultdef{gradrast/excavator_C_binned10ms}{n_dynamic}{39488}{}{1}
\resultdef{gradrast/excavator_C_binned10ms}{n_static}{48735}{}{1}
\resultdef{gradrast/excavator_C_binned10ms}{psnr}{30.64}{}{1}
\resultdef{gradrast/excavator_C_binned10ms}{ssim}{0.906}{}{1}
\resultdef{gradrast/excavator_C_binned10ms}{train_minutes}{97}{}{1}
\resultdef{gradrast/excavator_C_binned25ms}{iter_ms_p50}{129}{}{1}
\resultdef{gradrast/excavator_C_binned25ms}{iter_ms_p95}{178}{}{1}
\resultdef{gradrast/excavator_C_binned25ms}{lpips}{0.082}{}{1}
\resultdef{gradrast/excavator_C_binned25ms}{mask_lpips}{0.116}{}{1}
\resultdef{gradrast/excavator_C_binned25ms}{mask_psnr}{25.64}{}{1}
\resultdef{gradrast/excavator_C_binned25ms}{mask_ssim}{0.779}{}{1}
\resultdef{gradrast/excavator_C_binned25ms}{mid_lpips}{0.097}{}{1}
\resultdef{gradrast/excavator_C_binned25ms}{mid_mask_lpips}{0.143}{}{1}
\resultdef{gradrast/excavator_C_binned25ms}{mid_mask_psnr}{24.36}{}{1}
\resultdef{gradrast/excavator_C_binned25ms}{mid_mask_ssim}{0.751}{}{1}
\resultdef{gradrast/excavator_C_binned25ms}{mid_psnr}{29.62}{}{1}
\resultdef{gradrast/excavator_C_binned25ms}{mid_ssim}{0.900}{}{1}
\resultdef{gradrast/excavator_C_binned25ms}{n_dynamic}{32247}{}{1}
\resultdef{gradrast/excavator_C_binned25ms}{n_static}{53185}{}{1}
\resultdef{gradrast/excavator_C_binned25ms}{psnr}{30.80}{}{1}
\resultdef{gradrast/excavator_C_binned25ms}{ssim}{0.909}{}{1}
\resultdef{gradrast/excavator_C_binned25ms}{train_minutes}{60}{}{1}
\resultdef{gradrast/excavator_C_binned50ms}{iter_ms_p50}{45}{}{1}
\resultdef{gradrast/excavator_C_binned50ms}{iter_ms_p95}{94}{}{1}
\resultdef{gradrast/excavator_C_binned50ms}{lpips}{0.089}{}{1}
\resultdef{gradrast/excavator_C_binned50ms}{mask_lpips}{0.122}{}{1}
\resultdef{gradrast/excavator_C_binned50ms}{mask_psnr}{25.51}{}{1}
\resultdef{gradrast/excavator_C_binned50ms}{mask_ssim}{0.769}{}{1}
\resultdef{gradrast/excavator_C_binned50ms}{mid_lpips}{0.108}{}{1}
\resultdef{gradrast/excavator_C_binned50ms}{mid_mask_lpips}{0.150}{}{1}
\resultdef{gradrast/excavator_C_binned50ms}{mid_mask_psnr}{24.31}{}{1}
\resultdef{gradrast/excavator_C_binned50ms}{mid_mask_ssim}{0.742}{}{1}
\resultdef{gradrast/excavator_C_binned50ms}{mid_psnr}{29.15}{}{1}
\resultdef{gradrast/excavator_C_binned50ms}{mid_ssim}{0.893}{}{1}
\resultdef{gradrast/excavator_C_binned50ms}{n_dynamic}{38603}{}{1}
\resultdef{gradrast/excavator_C_binned50ms}{n_static}{51221}{}{1}
\resultdef{gradrast/excavator_C_binned50ms}{psnr}{30.32}{}{1}
\resultdef{gradrast/excavator_C_binned50ms}{ssim}{0.903}{}{1}
\resultdef{gradrast/excavator_C_binned50ms}{train_minutes}{25}{}{1}
\resultdef{gradrast/excavator_C_binned5ms}{iter_ms_p50}{369}{}{1}
\resultdef{gradrast/excavator_C_binned5ms}{iter_ms_p95}{422}{}{1}
\resultdef{gradrast/excavator_C_binned5ms}{lpips}{0.087}{}{1}
\resultdef{gradrast/excavator_C_binned5ms}{mask_lpips}{0.120}{}{1}
\resultdef{gradrast/excavator_C_binned5ms}{mask_psnr}{25.63}{}{1}
\resultdef{gradrast/excavator_C_binned5ms}{mask_ssim}{0.773}{}{1}
\resultdef{gradrast/excavator_C_binned5ms}{mid_lpips}{0.104}{}{1}
\resultdef{gradrast/excavator_C_binned5ms}{mid_mask_lpips}{0.148}{}{1}
\resultdef{gradrast/excavator_C_binned5ms}{mid_mask_psnr}{24.23}{}{1}
\resultdef{gradrast/excavator_C_binned5ms}{mid_mask_ssim}{0.745}{}{1}
\resultdef{gradrast/excavator_C_binned5ms}{mid_psnr}{29.48}{}{1}
\resultdef{gradrast/excavator_C_binned5ms}{mid_ssim}{0.897}{}{1}
\resultdef{gradrast/excavator_C_binned5ms}{n_dynamic}{36662}{}{1}
\resultdef{gradrast/excavator_C_binned5ms}{n_static}{49216}{}{1}
\resultdef{gradrast/excavator_C_binned5ms}{psnr}{30.73}{}{1}
\resultdef{gradrast/excavator_C_binned5ms}{ssim}{0.906}{}{1}
\resultdef{gradrast/excavator_C_binned5ms}{train_minutes}{158}{}{1}
\resultdef{gradrast/excavator_C_fixedC-learned}{iter_ms_p50}{138}{}{1}
\resultdef{gradrast/excavator_C_fixedC-learned}{iter_ms_p95}{247}{}{1}
\resultdef{gradrast/excavator_C_fixedC-learned}{lpips}{0.101}{}{1}
\resultdef{gradrast/excavator_C_fixedC-learned}{mask_lpips}{0.143}{}{1}
\resultdef{gradrast/excavator_C_fixedC-learned}{mask_psnr}{25.27}{}{1}
\resultdef{gradrast/excavator_C_fixedC-learned}{mask_ssim}{0.774}{}{1}
\resultdef{gradrast/excavator_C_fixedC-learned}{mid_lpips}{0.119}{}{1}
\resultdef{gradrast/excavator_C_fixedC-learned}{mid_mask_lpips}{0.171}{}{1}
\resultdef{gradrast/excavator_C_fixedC-learned}{mid_mask_psnr}{23.99}{}{1}
\resultdef{gradrast/excavator_C_fixedC-learned}{mid_mask_ssim}{0.748}{}{1}
\resultdef{gradrast/excavator_C_fixedC-learned}{mid_psnr}{29.03}{}{1}
\resultdef{gradrast/excavator_C_fixedC-learned}{mid_ssim}{0.896}{}{1}
\resultdef{gradrast/excavator_C_fixedC-learned}{n_dynamic}{41019}{}{1}
\resultdef{gradrast/excavator_C_fixedC-learned}{n_static}{35413}{}{1}
\resultdef{gradrast/excavator_C_fixedC-learned}{psnr}{30.21}{}{1}
\resultdef{gradrast/excavator_C_fixedC-learned}{ssim}{0.905}{}{1}
\resultdef{gradrast/excavator_C_fixedC-learned}{train_minutes}{67}{}{1}
\resultdef{gradrast/excavator_C_knots5}{iter_ms_p50}{155}{}{1}
\resultdef{gradrast/excavator_C_knots5}{iter_ms_p95}{263}{}{1}
\resultdef{gradrast/excavator_C_knots5}{lpips}{0.092}{}{1}
\resultdef{gradrast/excavator_C_knots5}{mask_lpips}{0.133}{}{1}
\resultdef{gradrast/excavator_C_knots5}{mask_psnr}{26.38}{}{1}
\resultdef{gradrast/excavator_C_knots5}{mask_ssim}{0.791}{}{1}
\resultdef{gradrast/excavator_C_knots5}{mid_lpips}{0.105}{}{1}
\resultdef{gradrast/excavator_C_knots5}{mid_mask_lpips}{0.155}{}{1}
\resultdef{gradrast/excavator_C_knots5}{mid_mask_psnr}{25.28}{}{1}
\resultdef{gradrast/excavator_C_knots5}{mid_mask_ssim}{0.768}{}{1}
\resultdef{gradrast/excavator_C_knots5}{mid_psnr}{30.37}{}{1}
\resultdef{gradrast/excavator_C_knots5}{mid_ssim}{0.904}{}{1}
\resultdef{gradrast/excavator_C_knots5}{n_dynamic}{40469}{}{1}
\resultdef{gradrast/excavator_C_knots5}{n_static}{41093}{}{1}
\resultdef{gradrast/excavator_C_knots5}{psnr}{31.32}{}{1}
\resultdef{gradrast/excavator_C_knots5}{ssim}{0.912}{}{1}
\resultdef{gradrast/excavator_C_knots5}{train_minutes}{77}{}{1}
\resultdef{gradrast/excavator_C_route-U2ctrl}{iter_ms_p50}{106}{38}{2}
\resultdef{gradrast/excavator_C_route-U2ctrl}{iter_ms_p95}{222}{132}{2}
\resultdef{gradrast/excavator_C_route-U2ctrl}{lpips}{0.091}{0.001}{2}
\resultdef{gradrast/excavator_C_route-U2ctrl}{mask_lpips}{0.131}{0.001}{2}
\resultdef{gradrast/excavator_C_route-U2ctrl}{mask_psnr}{26.48}{0.09}{2}
\resultdef{gradrast/excavator_C_route-U2ctrl}{mask_ssim}{0.795}{0.002}{2}
\resultdef{gradrast/excavator_C_route-U2ctrl}{mid_lpips}{0.104}{0.001}{2}
\resultdef{gradrast/excavator_C_route-U2ctrl}{mid_mask_lpips}{0.152}{0.001}{2}
\resultdef{gradrast/excavator_C_route-U2ctrl}{mid_mask_psnr}{25.32}{0.16}{2}
\resultdef{gradrast/excavator_C_route-U2ctrl}{mid_mask_ssim}{0.773}{0.003}{2}
\resultdef{gradrast/excavator_C_route-U2ctrl}{mid_psnr}{30.38}{0.15}{2}
\resultdef{gradrast/excavator_C_route-U2ctrl}{mid_ssim}{0.905}{0.003}{2}
\resultdef{gradrast/excavator_C_route-U2ctrl}{n_dynamic}{38129}{6290}{2}
\resultdef{gradrast/excavator_C_route-U2ctrl}{n_static}{44674}{4886}{2}
\resultdef{gradrast/excavator_C_route-U2ctrl}{psnr}{31.38}{0.09}{2}
\resultdef{gradrast/excavator_C_route-U2ctrl}{ssim}{0.913}{0.002}{2}
\resultdef{gradrast/excavator_C_route-U2ctrl}{train_minutes}{56}{26}{2}
\resultdef{gradrast/excavator_C_route-color}{iter_ms_p50}{88}{5}{2}
\resultdef{gradrast/excavator_C_route-color}{iter_ms_p95}{144}{19}{2}
\resultdef{gradrast/excavator_C_route-color}{lpips}{0.094}{0.000}{2}
\resultdef{gradrast/excavator_C_route-color}{mask_lpips}{0.135}{0.001}{2}
\resultdef{gradrast/excavator_C_route-color}{mask_psnr}{26.48}{0.16}{2}
\resultdef{gradrast/excavator_C_route-color}{mask_ssim}{0.796}{0.004}{2}
\resultdef{gradrast/excavator_C_route-color}{mid_lpips}{0.106}{0.000}{2}
\resultdef{gradrast/excavator_C_route-color}{mid_mask_lpips}{0.157}{0.002}{2}
\resultdef{gradrast/excavator_C_route-color}{mid_mask_psnr}{25.33}{0.16}{2}
\resultdef{gradrast/excavator_C_route-color}{mid_mask_ssim}{0.773}{0.004}{2}
\resultdef{gradrast/excavator_C_route-color}{mid_psnr}{30.29}{0.09}{2}
\resultdef{gradrast/excavator_C_route-color}{mid_ssim}{0.904}{0.001}{2}
\resultdef{gradrast/excavator_C_route-color}{n_dynamic}{36544}{3494}{2}
\resultdef{gradrast/excavator_C_route-color}{n_static}{49726}{1924}{2}
\resultdef{gradrast/excavator_C_route-color}{psnr}{31.25}{0.09}{2}
\resultdef{gradrast/excavator_C_route-color}{ssim}{0.911}{0.001}{2}
\resultdef{gradrast/excavator_C_route-color}{train_minutes}{42}{1}{2}
\resultdef{gradrast/excavator_C_route-motion}{iter_ms_p50}{108}{24}{2}
\resultdef{gradrast/excavator_C_route-motion}{iter_ms_p95}{205}{28}{2}
\resultdef{gradrast/excavator_C_route-motion}{lpips}{0.086}{0.001}{2}
\resultdef{gradrast/excavator_C_route-motion}{mask_lpips}{0.126}{0.002}{2}
\resultdef{gradrast/excavator_C_route-motion}{mask_psnr}{25.67}{0.12}{2}
\resultdef{gradrast/excavator_C_route-motion}{mask_ssim}{0.782}{0.001}{2}
\resultdef{gradrast/excavator_C_route-motion}{mid_lpips}{0.097}{0.002}{2}
\resultdef{gradrast/excavator_C_route-motion}{mid_mask_lpips}{0.145}{0.002}{2}
\resultdef{gradrast/excavator_C_route-motion}{mid_mask_psnr}{24.56}{0.09}{2}
\resultdef{gradrast/excavator_C_route-motion}{mid_mask_ssim}{0.758}{0.001}{2}
\resultdef{gradrast/excavator_C_route-motion}{mid_psnr}{29.79}{0.02}{2}
\resultdef{gradrast/excavator_C_route-motion}{mid_ssim}{0.904}{0.001}{2}
\resultdef{gradrast/excavator_C_route-motion}{n_dynamic}{35448}{1756}{2}
\resultdef{gradrast/excavator_C_route-motion}{n_static}{36762}{564}{2}
\resultdef{gradrast/excavator_C_route-motion}{psnr}{30.73}{0.05}{2}
\resultdef{gradrast/excavator_C_route-motion}{ssim}{0.912}{0.001}{2}
\resultdef{gradrast/excavator_C_route-motion}{train_minutes}{56}{0}{2}
\resultdef{gradrast/excavator_C_route-sensorOpen}{iter_ms_p50}{273}{97}{2}
\resultdef{gradrast/excavator_C_route-sensorOpen}{iter_ms_p95}{389}{181}{2}
\resultdef{gradrast/excavator_C_route-sensorOpen}{lpips}{0.076}{0.002}{2}
\resultdef{gradrast/excavator_C_route-sensorOpen}{mask_lpips}{0.106}{0.003}{2}
\resultdef{gradrast/excavator_C_route-sensorOpen}{mask_psnr}{26.84}{0.11}{2}
\resultdef{gradrast/excavator_C_route-sensorOpen}{mask_ssim}{0.804}{0.002}{2}
\resultdef{gradrast/excavator_C_route-sensorOpen}{mid_lpips}{0.088}{0.001}{2}
\resultdef{gradrast/excavator_C_route-sensorOpen}{mid_mask_lpips}{0.125}{0.002}{2}
\resultdef{gradrast/excavator_C_route-sensorOpen}{mid_mask_psnr}{25.63}{0.06}{2}
\resultdef{gradrast/excavator_C_route-sensorOpen}{mid_mask_ssim}{0.782}{0.000}{2}
\resultdef{gradrast/excavator_C_route-sensorOpen}{mid_psnr}{30.76}{0.03}{2}
\resultdef{gradrast/excavator_C_route-sensorOpen}{mid_ssim}{0.909}{0.000}{2}
\resultdef{gradrast/excavator_C_route-sensorOpen}{n_dynamic}{38073}{4262}{2}
\resultdef{gradrast/excavator_C_route-sensorOpen}{n_static}{44548}{1484}{2}
\resultdef{gradrast/excavator_C_route-sensorOpen}{psnr}{31.85}{0.16}{2}
\resultdef{gradrast/excavator_C_route-sensorOpen}{sensor_c_neg}{0.129}{0.000}{2}
\resultdef{gradrast/excavator_C_route-sensorOpen}{sensor_c_pos}{0.125}{0.000}{2}
\resultdef{gradrast/excavator_C_route-sensorOpen}{sensor_warp_max_dev}{0.251}{0.002}{2}
\resultdef{gradrast/excavator_C_route-sensorOpen}{ssim}{0.917}{0.000}{2}
\resultdef{gradrast/excavator_C_route-sensorOpen}{train_minutes}{122}{44}{2}
\resultdef{gradrast/excavator_C_route-sensorOpen-drop0}{iter_ms_p50}{293}{}{1}
\resultdef{gradrast/excavator_C_route-sensorOpen-drop0}{iter_ms_p95}{341}{}{1}
\resultdef{gradrast/excavator_C_route-sensorOpen-drop0}{lpips}{0.072}{}{1}
\resultdef{gradrast/excavator_C_route-sensorOpen-drop0}{mask_lpips}{0.103}{}{1}
\resultdef{gradrast/excavator_C_route-sensorOpen-drop0}{mask_psnr}{27.59}{}{1}
\resultdef{gradrast/excavator_C_route-sensorOpen-drop0}{mask_ssim}{0.819}{}{1}
\resultdef{gradrast/excavator_C_route-sensorOpen-drop0}{mid_lpips}{0.082}{}{1}
\resultdef{gradrast/excavator_C_route-sensorOpen-drop0}{mid_mask_lpips}{0.122}{}{1}
\resultdef{gradrast/excavator_C_route-sensorOpen-drop0}{mid_mask_psnr}{26.46}{}{1}
\resultdef{gradrast/excavator_C_route-sensorOpen-drop0}{mid_mask_ssim}{0.798}{}{1}
\resultdef{gradrast/excavator_C_route-sensorOpen-drop0}{mid_psnr}{31.58}{}{1}
\resultdef{gradrast/excavator_C_route-sensorOpen-drop0}{mid_ssim}{0.915}{}{1}
\resultdef{gradrast/excavator_C_route-sensorOpen-drop0}{n_dynamic}{33236}{}{1}
\resultdef{gradrast/excavator_C_route-sensorOpen-drop0}{n_static}{45543}{}{1}
\resultdef{gradrast/excavator_C_route-sensorOpen-drop0}{psnr}{32.58}{}{1}
\resultdef{gradrast/excavator_C_route-sensorOpen-drop0}{sensor_c_neg}{0.134}{}{1}
\resultdef{gradrast/excavator_C_route-sensorOpen-drop0}{sensor_c_pos}{0.131}{}{1}
\resultdef{gradrast/excavator_C_route-sensorOpen-drop0}{sensor_warp_max_dev}{0.145}{}{1}
\resultdef{gradrast/excavator_C_route-sensorOpen-drop0}{ssim}{0.922}{}{1}
\resultdef{gradrast/excavator_C_route-sensorOpen-drop0}{train_minutes}{127}{}{1}
\resultdef{gradrast/excavator_C_route-tl}{iter_ms_p50}{84}{6}{2}
\resultdef{gradrast/excavator_C_route-tl}{iter_ms_p95}{122}{7}{2}
\resultdef{gradrast/excavator_C_route-tl}{lpips}{0.092}{0.001}{2}
\resultdef{gradrast/excavator_C_route-tl}{mask_lpips}{0.132}{0.002}{2}
\resultdef{gradrast/excavator_C_route-tl}{mask_psnr}{26.35}{0.16}{2}
\resultdef{gradrast/excavator_C_route-tl}{mask_ssim}{0.795}{0.003}{2}
\resultdef{gradrast/excavator_C_route-tl}{mid_lpips}{0.106}{0.002}{2}
\resultdef{gradrast/excavator_C_route-tl}{mid_mask_lpips}{0.156}{0.002}{2}
\resultdef{gradrast/excavator_C_route-tl}{mid_mask_psnr}{25.12}{0.16}{2}
\resultdef{gradrast/excavator_C_route-tl}{mid_mask_ssim}{0.772}{0.003}{2}
\resultdef{gradrast/excavator_C_route-tl}{mid_psnr}{30.19}{0.14}{2}
\resultdef{gradrast/excavator_C_route-tl}{mid_ssim}{0.906}{0.001}{2}
\resultdef{gradrast/excavator_C_route-tl}{n_dynamic}{38114}{3583}{2}
\resultdef{gradrast/excavator_C_route-tl}{n_static}{46917}{4055}{2}
\resultdef{gradrast/excavator_C_route-tl}{psnr}{31.28}{0.15}{2}
\resultdef{gradrast/excavator_C_route-tl}{ssim}{0.914}{0.001}{2}
\resultdef{gradrast/excavator_C_route-tl}{train_minutes}{39}{4}{2}
\resultdef{gradrast/excavator_C_sensorOpen-nH3}{iter_ms_p50}{288}{}{1}
\resultdef{gradrast/excavator_C_sensorOpen-nH3}{iter_ms_p95}{383}{}{1}
\resultdef{gradrast/excavator_C_sensorOpen-nH3}{lpips}{0.072}{}{1}
\resultdef{gradrast/excavator_C_sensorOpen-nH3}{mask_lpips}{0.102}{}{1}
\resultdef{gradrast/excavator_C_sensorOpen-nH3}{mask_psnr}{26.99}{}{1}
\resultdef{gradrast/excavator_C_sensorOpen-nH3}{mask_ssim}{0.807}{}{1}
\resultdef{gradrast/excavator_C_sensorOpen-nH3}{mid_lpips}{0.084}{}{1}
\resultdef{gradrast/excavator_C_sensorOpen-nH3}{mid_mask_lpips}{0.122}{}{1}
\resultdef{gradrast/excavator_C_sensorOpen-nH3}{mid_mask_psnr}{25.74}{}{1}
\resultdef{gradrast/excavator_C_sensorOpen-nH3}{mid_mask_ssim}{0.783}{}{1}
\resultdef{gradrast/excavator_C_sensorOpen-nH3}{mid_psnr}{30.97}{}{1}
\resultdef{gradrast/excavator_C_sensorOpen-nH3}{mid_ssim}{0.911}{}{1}
\resultdef{gradrast/excavator_C_sensorOpen-nH3}{n_dynamic}{37606}{}{1}
\resultdef{gradrast/excavator_C_sensorOpen-nH3}{n_static}{42725}{}{1}
\resultdef{gradrast/excavator_C_sensorOpen-nH3}{psnr}{32.10}{}{1}
\resultdef{gradrast/excavator_C_sensorOpen-nH3}{sensor_c_neg}{0.130}{}{1}
\resultdef{gradrast/excavator_C_sensorOpen-nH3}{sensor_c_pos}{0.126}{}{1}
\resultdef{gradrast/excavator_C_sensorOpen-nH3}{sensor_warp_max_dev}{0.248}{}{1}
\resultdef{gradrast/excavator_C_sensorOpen-nH3}{ssim}{0.918}{}{1}
\resultdef{gradrast/excavator_C_sensorOpen-nH3}{train_minutes}{128}{}{1}
\resultdef{gradrast/excavator_D_fixedC-learned}{iter_ms_p50}{114}{}{1}
\resultdef{gradrast/excavator_D_fixedC-learned}{iter_ms_p95}{288}{}{1}
\resultdef{gradrast/excavator_D_fixedC-learned}{lpips}{0.127}{}{1}
\resultdef{gradrast/excavator_D_fixedC-learned}{mask_lpips}{0.182}{}{1}
\resultdef{gradrast/excavator_D_fixedC-learned}{mask_psnr}{22.77}{}{1}
\resultdef{gradrast/excavator_D_fixedC-learned}{mask_ssim}{0.732}{}{1}
\resultdef{gradrast/excavator_D_fixedC-learned}{mid_lpips}{0.154}{}{1}
\resultdef{gradrast/excavator_D_fixedC-learned}{mid_mask_lpips}{0.225}{}{1}
\resultdef{gradrast/excavator_D_fixedC-learned}{mid_mask_psnr}{21.33}{}{1}
\resultdef{gradrast/excavator_D_fixedC-learned}{mid_mask_ssim}{0.706}{}{1}
\resultdef{gradrast/excavator_D_fixedC-learned}{mid_psnr}{26.16}{}{1}
\resultdef{gradrast/excavator_D_fixedC-learned}{mid_ssim}{0.874}{}{1}
\resultdef{gradrast/excavator_D_fixedC-learned}{n_dynamic}{24793}{}{1}
\resultdef{gradrast/excavator_D_fixedC-learned}{n_static}{57306}{}{1}
\resultdef{gradrast/excavator_D_fixedC-learned}{psnr}{27.62}{}{1}
\resultdef{gradrast/excavator_D_fixedC-learned}{ssim}{0.887}{}{1}
\resultdef{gradrast/excavator_D_fixedC-learned}{train_minutes}{66}{}{1}
\resultdef{gradrast/excavator_D_route-U2ctrl}{iter_ms_p50}{73}{8}{2}
\resultdef{gradrast/excavator_D_route-U2ctrl}{iter_ms_p95}{113}{1}{2}
\resultdef{gradrast/excavator_D_route-U2ctrl}{lpips}{0.122}{0.002}{2}
\resultdef{gradrast/excavator_D_route-U2ctrl}{mask_lpips}{0.173}{0.000}{2}
\resultdef{gradrast/excavator_D_route-U2ctrl}{mask_psnr}{23.83}{0.06}{2}
\resultdef{gradrast/excavator_D_route-U2ctrl}{mask_ssim}{0.751}{0.007}{2}
\resultdef{gradrast/excavator_D_route-U2ctrl}{mid_lpips}{0.144}{0.000}{2}
\resultdef{gradrast/excavator_D_route-U2ctrl}{mid_mask_lpips}{0.202}{0.001}{2}
\resultdef{gradrast/excavator_D_route-U2ctrl}{mid_mask_psnr}{22.72}{0.04}{2}
\resultdef{gradrast/excavator_D_route-U2ctrl}{mid_mask_ssim}{0.727}{0.008}{2}
\resultdef{gradrast/excavator_D_route-U2ctrl}{mid_psnr}{27.52}{0.13}{2}
\resultdef{gradrast/excavator_D_route-U2ctrl}{mid_ssim}{0.884}{0.002}{2}
\resultdef{gradrast/excavator_D_route-U2ctrl}{n_dynamic}{27543}{6856}{2}
\resultdef{gradrast/excavator_D_route-U2ctrl}{n_static}{74526}{18740}{2}
\resultdef{gradrast/excavator_D_route-U2ctrl}{psnr}{28.62}{0.20}{2}
\resultdef{gradrast/excavator_D_route-U2ctrl}{ssim}{0.895}{0.001}{2}
\resultdef{gradrast/excavator_D_route-U2ctrl}{train_minutes}{34}{4}{2}
\resultdef{gradrast/excavator_D_route-color}{iter_ms_p50}{89}{6}{2}
\resultdef{gradrast/excavator_D_route-color}{iter_ms_p95}{149}{23}{2}
\resultdef{gradrast/excavator_D_route-color}{lpips}{0.123}{0.001}{2}
\resultdef{gradrast/excavator_D_route-color}{mask_lpips}{0.178}{0.003}{2}
\resultdef{gradrast/excavator_D_route-color}{mask_psnr}{23.67}{0.15}{2}
\resultdef{gradrast/excavator_D_route-color}{mask_ssim}{0.743}{0.003}{2}
\resultdef{gradrast/excavator_D_route-color}{mid_lpips}{0.147}{0.002}{2}
\resultdef{gradrast/excavator_D_route-color}{mid_mask_lpips}{0.212}{0.005}{2}
\resultdef{gradrast/excavator_D_route-color}{mid_mask_psnr}{22.50}{0.24}{2}
\resultdef{gradrast/excavator_D_route-color}{mid_mask_ssim}{0.718}{0.005}{2}
\resultdef{gradrast/excavator_D_route-color}{mid_psnr}{27.34}{0.24}{2}
\resultdef{gradrast/excavator_D_route-color}{mid_ssim}{0.879}{0.002}{2}
\resultdef{gradrast/excavator_D_route-color}{n_dynamic}{28532}{279}{2}
\resultdef{gradrast/excavator_D_route-color}{n_static}{73124}{2460}{2}
\resultdef{gradrast/excavator_D_route-color}{psnr}{28.48}{0.18}{2}
\resultdef{gradrast/excavator_D_route-color}{ssim}{0.890}{0.001}{2}
\resultdef{gradrast/excavator_D_route-color}{train_minutes}{43}{0}{2}
\resultdef{gradrast/excavator_D_route-motion}{iter_ms_p50}{145}{44}{2}
\resultdef{gradrast/excavator_D_route-motion}{iter_ms_p95}{239}{102}{2}
\resultdef{gradrast/excavator_D_route-motion}{lpips}{0.117}{0.000}{2}
\resultdef{gradrast/excavator_D_route-motion}{mask_lpips}{0.170}{0.002}{2}
\resultdef{gradrast/excavator_D_route-motion}{mask_psnr}{23.08}{0.12}{2}
\resultdef{gradrast/excavator_D_route-motion}{mask_ssim}{0.727}{0.002}{2}
\resultdef{gradrast/excavator_D_route-motion}{mid_lpips}{0.142}{0.000}{2}
\resultdef{gradrast/excavator_D_route-motion}{mid_mask_lpips}{0.202}{0.006}{2}
\resultdef{gradrast/excavator_D_route-motion}{mid_mask_psnr}{21.93}{0.06}{2}
\resultdef{gradrast/excavator_D_route-motion}{mid_mask_ssim}{0.701}{0.005}{2}
\resultdef{gradrast/excavator_D_route-motion}{mid_psnr}{27.06}{0.10}{2}
\resultdef{gradrast/excavator_D_route-motion}{mid_ssim}{0.877}{0.003}{2}
\resultdef{gradrast/excavator_D_route-motion}{n_dynamic}{23854}{2812}{2}
\resultdef{gradrast/excavator_D_route-motion}{n_static}{54756}{1311}{2}
\resultdef{gradrast/excavator_D_route-motion}{psnr}{28.17}{0.04}{2}
\resultdef{gradrast/excavator_D_route-motion}{ssim}{0.889}{0.002}{2}
\resultdef{gradrast/excavator_D_route-motion}{train_minutes}{65}{20}{2}
\resultdef{gradrast/excavator_D_route-sensorOpen}{iter_ms_p50}{342}{187}{2}
\resultdef{gradrast/excavator_D_route-sensorOpen}{iter_ms_p95}{558}{401}{2}
\resultdef{gradrast/excavator_D_route-sensorOpen}{lpips}{0.104}{0.001}{2}
\resultdef{gradrast/excavator_D_route-sensorOpen}{mask_lpips}{0.148}{0.001}{2}
\resultdef{gradrast/excavator_D_route-sensorOpen}{mask_psnr}{24.39}{0.10}{2}
\resultdef{gradrast/excavator_D_route-sensorOpen}{mask_ssim}{0.755}{0.004}{2}
\resultdef{gradrast/excavator_D_route-sensorOpen}{mid_lpips}{0.128}{0.004}{2}
\resultdef{gradrast/excavator_D_route-sensorOpen}{mid_mask_lpips}{0.182}{0.004}{2}
\resultdef{gradrast/excavator_D_route-sensorOpen}{mid_mask_psnr}{23.10}{0.06}{2}
\resultdef{gradrast/excavator_D_route-sensorOpen}{mid_mask_ssim}{0.730}{0.001}{2}
\resultdef{gradrast/excavator_D_route-sensorOpen}{mid_psnr}{28.18}{0.15}{2}
\resultdef{gradrast/excavator_D_route-sensorOpen}{mid_ssim}{0.885}{0.002}{2}
\resultdef{gradrast/excavator_D_route-sensorOpen}{n_dynamic}{32468}{3369}{2}
\resultdef{gradrast/excavator_D_route-sensorOpen}{n_static}{58958}{1828}{2}
\resultdef{gradrast/excavator_D_route-sensorOpen}{psnr}{29.50}{0.00}{2}
\resultdef{gradrast/excavator_D_route-sensorOpen}{sensor_c_neg}{0.121}{0.000}{2}
\resultdef{gradrast/excavator_D_route-sensorOpen}{sensor_c_pos}{0.117}{0.000}{2}
\resultdef{gradrast/excavator_D_route-sensorOpen}{sensor_warp_max_dev}{0.279}{0.003}{2}
\resultdef{gradrast/excavator_D_route-sensorOpen}{ssim}{0.897}{0.000}{2}
\resultdef{gradrast/excavator_D_route-sensorOpen}{train_minutes}{159}{93}{2}
\resultdef{gradrast/excavator_D_route-sensorOpen-drop0}{iter_ms_p50}{286}{}{1}
\resultdef{gradrast/excavator_D_route-sensorOpen-drop0}{iter_ms_p95}{338}{}{1}
\resultdef{gradrast/excavator_D_route-sensorOpen-drop0}{lpips}{0.106}{}{1}
\resultdef{gradrast/excavator_D_route-sensorOpen-drop0}{mask_lpips}{0.148}{}{1}
\resultdef{gradrast/excavator_D_route-sensorOpen-drop0}{mask_psnr}{24.73}{}{1}
\resultdef{gradrast/excavator_D_route-sensorOpen-drop0}{mask_ssim}{0.773}{}{1}
\resultdef{gradrast/excavator_D_route-sensorOpen-drop0}{mid_lpips}{0.130}{}{1}
\resultdef{gradrast/excavator_D_route-sensorOpen-drop0}{mid_mask_lpips}{0.179}{}{1}
\resultdef{gradrast/excavator_D_route-sensorOpen-drop0}{mid_mask_psnr}{23.47}{}{1}
\resultdef{gradrast/excavator_D_route-sensorOpen-drop0}{mid_mask_ssim}{0.751}{}{1}
\resultdef{gradrast/excavator_D_route-sensorOpen-drop0}{mid_psnr}{28.29}{}{1}
\resultdef{gradrast/excavator_D_route-sensorOpen-drop0}{mid_ssim}{0.891}{}{1}
\resultdef{gradrast/excavator_D_route-sensorOpen-drop0}{n_dynamic}{28181}{}{1}
\resultdef{gradrast/excavator_D_route-sensorOpen-drop0}{n_static}{69505}{}{1}
\resultdef{gradrast/excavator_D_route-sensorOpen-drop0}{psnr}{29.63}{}{1}
\resultdef{gradrast/excavator_D_route-sensorOpen-drop0}{sensor_c_neg}{0.124}{}{1}
\resultdef{gradrast/excavator_D_route-sensorOpen-drop0}{sensor_c_pos}{0.121}{}{1}
\resultdef{gradrast/excavator_D_route-sensorOpen-drop0}{sensor_warp_max_dev}{0.161}{}{1}
\resultdef{gradrast/excavator_D_route-sensorOpen-drop0}{ssim}{0.902}{}{1}
\resultdef{gradrast/excavator_D_route-sensorOpen-drop0}{train_minutes}{124}{}{1}
\resultdef{gradrast/excavator_D_route-tl}{iter_ms_p50}{122}{61}{2}
\resultdef{gradrast/excavator_D_route-tl}{iter_ms_p95}{158}{63}{2}
\resultdef{gradrast/excavator_D_route-tl}{lpips}{0.119}{0.000}{2}
\resultdef{gradrast/excavator_D_route-tl}{mask_lpips}{0.171}{0.002}{2}
\resultdef{gradrast/excavator_D_route-tl}{mask_psnr}{23.84}{0.04}{2}
\resultdef{gradrast/excavator_D_route-tl}{mask_ssim}{0.753}{0.001}{2}
\resultdef{gradrast/excavator_D_route-tl}{mid_lpips}{0.148}{0.004}{2}
\resultdef{gradrast/excavator_D_route-tl}{mid_mask_lpips}{0.205}{0.007}{2}
\resultdef{gradrast/excavator_D_route-tl}{mid_mask_psnr}{22.40}{0.10}{2}
\resultdef{gradrast/excavator_D_route-tl}{mid_mask_ssim}{0.729}{0.001}{2}
\resultdef{gradrast/excavator_D_route-tl}{mid_psnr}{26.93}{0.10}{2}
\resultdef{gradrast/excavator_D_route-tl}{mid_ssim}{0.884}{0.001}{2}
\resultdef{gradrast/excavator_D_route-tl}{n_dynamic}{23758}{5798}{2}
\resultdef{gradrast/excavator_D_route-tl}{n_static}{69642}{4371}{2}
\resultdef{gradrast/excavator_D_route-tl}{psnr}{28.54}{0.00}{2}
\resultdef{gradrast/excavator_D_route-tl}{ssim}{0.896}{0.001}{2}
\resultdef{gradrast/excavator_D_route-tl}{train_minutes}{54}{24}{2}
\resultdef{gradrast/excavator_D_sensorOpen-nH3}{iter_ms_p50}{359}{}{1}
\resultdef{gradrast/excavator_D_sensorOpen-nH3}{iter_ms_p95}{552}{}{1}
\resultdef{gradrast/excavator_D_sensorOpen-nH3}{lpips}{0.101}{}{1}
\resultdef{gradrast/excavator_D_sensorOpen-nH3}{mask_lpips}{0.146}{}{1}
\resultdef{gradrast/excavator_D_sensorOpen-nH3}{mask_psnr}{24.48}{}{1}
\resultdef{gradrast/excavator_D_sensorOpen-nH3}{mask_ssim}{0.759}{}{1}
\resultdef{gradrast/excavator_D_sensorOpen-nH3}{mid_lpips}{0.124}{}{1}
\resultdef{gradrast/excavator_D_sensorOpen-nH3}{mid_mask_lpips}{0.181}{}{1}
\resultdef{gradrast/excavator_D_sensorOpen-nH3}{mid_mask_psnr}{22.95}{}{1}
\resultdef{gradrast/excavator_D_sensorOpen-nH3}{mid_mask_ssim}{0.730}{}{1}
\resultdef{gradrast/excavator_D_sensorOpen-nH3}{mid_psnr}{28.10}{}{1}
\resultdef{gradrast/excavator_D_sensorOpen-nH3}{mid_ssim}{0.885}{}{1}
\resultdef{gradrast/excavator_D_sensorOpen-nH3}{n_dynamic}{27016}{}{1}
\resultdef{gradrast/excavator_D_sensorOpen-nH3}{n_static}{59950}{}{1}
\resultdef{gradrast/excavator_D_sensorOpen-nH3}{psnr}{29.60}{}{1}
\resultdef{gradrast/excavator_D_sensorOpen-nH3}{sensor_c_neg}{0.121}{}{1}
\resultdef{gradrast/excavator_D_sensorOpen-nH3}{sensor_c_pos}{0.117}{}{1}
\resultdef{gradrast/excavator_D_sensorOpen-nH3}{sensor_warp_max_dev}{0.277}{}{1}
\resultdef{gradrast/excavator_D_sensorOpen-nH3}{ssim}{0.897}{}{1}
\resultdef{gradrast/excavator_D_sensorOpen-nH3}{train_minutes}{162}{}{1}
\resultdef{gradrast/jeep_posefix_C_fixedC-learned}{iter_ms_p50}{193}{}{1}
\resultdef{gradrast/jeep_posefix_C_fixedC-learned}{iter_ms_p95}{471}{}{1}
\resultdef{gradrast/jeep_posefix_C_fixedC-learned}{lpips}{0.064}{}{1}
\resultdef{gradrast/jeep_posefix_C_fixedC-learned}{mask_lpips}{0.155}{}{1}
\resultdef{gradrast/jeep_posefix_C_fixedC-learned}{mask_psnr}{24.65}{}{1}
\resultdef{gradrast/jeep_posefix_C_fixedC-learned}{mask_ssim}{0.713}{}{1}
\resultdef{gradrast/jeep_posefix_C_fixedC-learned}{mid_lpips}{0.070}{}{1}
\resultdef{gradrast/jeep_posefix_C_fixedC-learned}{mid_mask_lpips}{0.173}{}{1}
\resultdef{gradrast/jeep_posefix_C_fixedC-learned}{mid_mask_psnr}{23.78}{}{1}
\resultdef{gradrast/jeep_posefix_C_fixedC-learned}{mid_mask_ssim}{0.686}{}{1}
\resultdef{gradrast/jeep_posefix_C_fixedC-learned}{mid_psnr}{29.17}{}{1}
\resultdef{gradrast/jeep_posefix_C_fixedC-learned}{mid_ssim}{0.869}{}{1}
\resultdef{gradrast/jeep_posefix_C_fixedC-learned}{n_dynamic}{30261}{}{1}
\resultdef{gradrast/jeep_posefix_C_fixedC-learned}{n_static}{60895}{}{1}
\resultdef{gradrast/jeep_posefix_C_fixedC-learned}{psnr}{29.99}{}{1}
\resultdef{gradrast/jeep_posefix_C_fixedC-learned}{ssim}{0.877}{}{1}
\resultdef{gradrast/jeep_posefix_C_fixedC-learned}{train_minutes}{105}{}{1}
\resultdef{gradrast/jeep_posefix_C_route-U2ctrl}{iter_ms_p50}{153}{26}{2}
\resultdef{gradrast/jeep_posefix_C_route-U2ctrl}{iter_ms_p95}{245}{96}{2}
\resultdef{gradrast/jeep_posefix_C_route-U2ctrl}{lpips}{0.058}{0.001}{2}
\resultdef{gradrast/jeep_posefix_C_route-U2ctrl}{mask_lpips}{0.132}{0.003}{2}
\resultdef{gradrast/jeep_posefix_C_route-U2ctrl}{mask_psnr}{25.39}{0.07}{2}
\resultdef{gradrast/jeep_posefix_C_route-U2ctrl}{mask_ssim}{0.731}{0.003}{2}
\resultdef{gradrast/jeep_posefix_C_route-U2ctrl}{mid_lpips}{0.063}{0.002}{2}
\resultdef{gradrast/jeep_posefix_C_route-U2ctrl}{mid_mask_lpips}{0.142}{0.004}{2}
\resultdef{gradrast/jeep_posefix_C_route-U2ctrl}{mid_mask_psnr}{24.75}{0.08}{2}
\resultdef{gradrast/jeep_posefix_C_route-U2ctrl}{mid_mask_ssim}{0.709}{0.003}{2}
\resultdef{gradrast/jeep_posefix_C_route-U2ctrl}{mid_psnr}{29.71}{0.09}{2}
\resultdef{gradrast/jeep_posefix_C_route-U2ctrl}{mid_ssim}{0.871}{0.001}{2}
\resultdef{gradrast/jeep_posefix_C_route-U2ctrl}{n_dynamic}{33605}{12380}{2}
\resultdef{gradrast/jeep_posefix_C_route-U2ctrl}{n_static}{66154}{9090}{2}
\resultdef{gradrast/jeep_posefix_C_route-U2ctrl}{psnr}{30.42}{0.06}{2}
\resultdef{gradrast/jeep_posefix_C_route-U2ctrl}{ssim}{0.878}{0.001}{2}
\resultdef{gradrast/jeep_posefix_C_route-U2ctrl}{train_minutes}{70}{18}{2}
\resultdef{gradrast/jeep_posefix_C_route-color}{iter_ms_p50}{76}{5}{2}
\resultdef{gradrast/jeep_posefix_C_route-color}{iter_ms_p95}{111}{4}{2}
\resultdef{gradrast/jeep_posefix_C_route-color}{lpips}{0.060}{0.001}{2}
\resultdef{gradrast/jeep_posefix_C_route-color}{mask_lpips}{0.142}{0.004}{2}
\resultdef{gradrast/jeep_posefix_C_route-color}{mask_psnr}{25.13}{0.01}{2}
\resultdef{gradrast/jeep_posefix_C_route-color}{mask_ssim}{0.725}{0.003}{2}
\resultdef{gradrast/jeep_posefix_C_route-color}{mid_lpips}{0.065}{0.001}{2}
\resultdef{gradrast/jeep_posefix_C_route-color}{mid_mask_lpips}{0.153}{0.005}{2}
\resultdef{gradrast/jeep_posefix_C_route-color}{mid_mask_psnr}{24.51}{0.02}{2}
\resultdef{gradrast/jeep_posefix_C_route-color}{mid_mask_ssim}{0.705}{0.003}{2}
\resultdef{gradrast/jeep_posefix_C_route-color}{mid_psnr}{29.49}{0.04}{2}
\resultdef{gradrast/jeep_posefix_C_route-color}{mid_ssim}{0.872}{0.002}{2}
\resultdef{gradrast/jeep_posefix_C_route-color}{n_dynamic}{32420}{2805}{2}
\resultdef{gradrast/jeep_posefix_C_route-color}{n_static}{67476}{2403}{2}
\resultdef{gradrast/jeep_posefix_C_route-color}{psnr}{30.10}{0.02}{2}
\resultdef{gradrast/jeep_posefix_C_route-color}{ssim}{0.878}{0.001}{2}
\resultdef{gradrast/jeep_posefix_C_route-color}{train_minutes}{35}{3}{2}
\resultdef{gradrast/jeep_posefix_C_route-motion}{iter_ms_p50}{120}{47}{2}
\resultdef{gradrast/jeep_posefix_C_route-motion}{iter_ms_p95}{159}{44}{2}
\resultdef{gradrast/jeep_posefix_C_route-motion}{lpips}{0.060}{0.000}{2}
\resultdef{gradrast/jeep_posefix_C_route-motion}{mask_lpips}{0.151}{0.002}{2}
\resultdef{gradrast/jeep_posefix_C_route-motion}{mask_psnr}{24.56}{0.09}{2}
\resultdef{gradrast/jeep_posefix_C_route-motion}{mask_ssim}{0.704}{0.006}{2}
\resultdef{gradrast/jeep_posefix_C_route-motion}{mid_lpips}{0.065}{0.000}{2}
\resultdef{gradrast/jeep_posefix_C_route-motion}{mid_mask_lpips}{0.165}{0.000}{2}
\resultdef{gradrast/jeep_posefix_C_route-motion}{mid_mask_psnr}{23.75}{0.16}{2}
\resultdef{gradrast/jeep_posefix_C_route-motion}{mid_mask_ssim}{0.673}{0.011}{2}
\resultdef{gradrast/jeep_posefix_C_route-motion}{mid_psnr}{29.75}{0.23}{2}
\resultdef{gradrast/jeep_posefix_C_route-motion}{mid_ssim}{0.872}{0.003}{2}
\resultdef{gradrast/jeep_posefix_C_route-motion}{n_dynamic}{22152}{858}{2}
\resultdef{gradrast/jeep_posefix_C_route-motion}{n_static}{61903}{1329}{2}
\resultdef{gradrast/jeep_posefix_C_route-motion}{psnr}{30.41}{0.14}{2}
\resultdef{gradrast/jeep_posefix_C_route-motion}{ssim}{0.879}{0.002}{2}
\resultdef{gradrast/jeep_posefix_C_route-motion}{train_minutes}{52}{18}{2}
\resultdef{gradrast/jeep_posefix_C_route-sensorOpen}{iter_ms_p50}{233}{110}{2}
\resultdef{gradrast/jeep_posefix_C_route-sensorOpen}{iter_ms_p95}{341}{210}{2}
\resultdef{gradrast/jeep_posefix_C_route-sensorOpen}{lpips}{0.049}{0.001}{2}
\resultdef{gradrast/jeep_posefix_C_route-sensorOpen}{mask_lpips}{0.097}{0.003}{2}
\resultdef{gradrast/jeep_posefix_C_route-sensorOpen}{mask_psnr}{25.83}{0.02}{2}
\resultdef{gradrast/jeep_posefix_C_route-sensorOpen}{mask_ssim}{0.741}{0.002}{2}
\resultdef{gradrast/jeep_posefix_C_route-sensorOpen}{mid_lpips}{0.053}{0.001}{2}
\resultdef{gradrast/jeep_posefix_C_route-sensorOpen}{mid_mask_lpips}{0.106}{0.001}{2}
\resultdef{gradrast/jeep_posefix_C_route-sensorOpen}{mid_mask_psnr}{25.28}{0.02}{2}
\resultdef{gradrast/jeep_posefix_C_route-sensorOpen}{mid_mask_ssim}{0.720}{0.001}{2}
\resultdef{gradrast/jeep_posefix_C_route-sensorOpen}{mid_psnr}{30.12}{0.08}{2}
\resultdef{gradrast/jeep_posefix_C_route-sensorOpen}{mid_ssim}{0.874}{0.001}{2}
\resultdef{gradrast/jeep_posefix_C_route-sensorOpen}{n_dynamic}{36680}{5069}{2}
\resultdef{gradrast/jeep_posefix_C_route-sensorOpen}{n_static}{62160}{2304}{2}
\resultdef{gradrast/jeep_posefix_C_route-sensorOpen}{psnr}{30.80}{0.04}{2}
\resultdef{gradrast/jeep_posefix_C_route-sensorOpen}{sensor_c_neg}{0.109}{0.000}{2}
\resultdef{gradrast/jeep_posefix_C_route-sensorOpen}{sensor_c_pos}{0.107}{0.000}{2}
\resultdef{gradrast/jeep_posefix_C_route-sensorOpen}{sensor_warp_max_dev}{0.257}{0.000}{2}
\resultdef{gradrast/jeep_posefix_C_route-sensorOpen}{ssim}{0.881}{0.001}{2}
\resultdef{gradrast/jeep_posefix_C_route-sensorOpen}{train_minutes}{104}{50}{2}
\resultdef{gradrast/jeep_posefix_C_route-sensorOpen-drop0}{iter_ms_p50}{226}{}{1}
\resultdef{gradrast/jeep_posefix_C_route-sensorOpen-drop0}{iter_ms_p95}{288}{}{1}
\resultdef{gradrast/jeep_posefix_C_route-sensorOpen-drop0}{lpips}{0.048}{}{1}
\resultdef{gradrast/jeep_posefix_C_route-sensorOpen-drop0}{mask_lpips}{0.097}{}{1}
\resultdef{gradrast/jeep_posefix_C_route-sensorOpen-drop0}{mask_psnr}{26.11}{}{1}
\resultdef{gradrast/jeep_posefix_C_route-sensorOpen-drop0}{mask_ssim}{0.752}{}{1}
\resultdef{gradrast/jeep_posefix_C_route-sensorOpen-drop0}{mid_lpips}{0.052}{}{1}
\resultdef{gradrast/jeep_posefix_C_route-sensorOpen-drop0}{mid_mask_lpips}{0.104}{}{1}
\resultdef{gradrast/jeep_posefix_C_route-sensorOpen-drop0}{mid_mask_psnr}{25.65}{}{1}
\resultdef{gradrast/jeep_posefix_C_route-sensorOpen-drop0}{mid_mask_ssim}{0.735}{}{1}
\resultdef{gradrast/jeep_posefix_C_route-sensorOpen-drop0}{mid_psnr}{30.53}{}{1}
\resultdef{gradrast/jeep_posefix_C_route-sensorOpen-drop0}{mid_ssim}{0.880}{}{1}
\resultdef{gradrast/jeep_posefix_C_route-sensorOpen-drop0}{n_dynamic}{29358}{}{1}
\resultdef{gradrast/jeep_posefix_C_route-sensorOpen-drop0}{n_static}{69455}{}{1}
\resultdef{gradrast/jeep_posefix_C_route-sensorOpen-drop0}{psnr}{31.08}{}{1}
\resultdef{gradrast/jeep_posefix_C_route-sensorOpen-drop0}{sensor_c_neg}{0.114}{}{1}
\resultdef{gradrast/jeep_posefix_C_route-sensorOpen-drop0}{sensor_c_pos}{0.113}{}{1}
\resultdef{gradrast/jeep_posefix_C_route-sensorOpen-drop0}{sensor_warp_max_dev}{0.145}{}{1}
\resultdef{gradrast/jeep_posefix_C_route-sensorOpen-drop0}{ssim}{0.885}{}{1}
\resultdef{gradrast/jeep_posefix_C_route-sensorOpen-drop0}{train_minutes}{102}{}{1}
\resultdef{gradrast/jeep_posefix_C_route-tl}{iter_ms_p50}{74}{2}{2}
\resultdef{gradrast/jeep_posefix_C_route-tl}{iter_ms_p95}{110}{1}{2}
\resultdef{gradrast/jeep_posefix_C_route-tl}{lpips}{0.058}{0.001}{2}
\resultdef{gradrast/jeep_posefix_C_route-tl}{mask_lpips}{0.140}{0.002}{2}
\resultdef{gradrast/jeep_posefix_C_route-tl}{mask_psnr}{25.27}{0.08}{2}
\resultdef{gradrast/jeep_posefix_C_route-tl}{mask_ssim}{0.727}{0.004}{2}
\resultdef{gradrast/jeep_posefix_C_route-tl}{mid_lpips}{0.063}{0.001}{2}
\resultdef{gradrast/jeep_posefix_C_route-tl}{mid_mask_lpips}{0.154}{0.004}{2}
\resultdef{gradrast/jeep_posefix_C_route-tl}{mid_mask_psnr}{24.53}{0.10}{2}
\resultdef{gradrast/jeep_posefix_C_route-tl}{mid_mask_ssim}{0.705}{0.004}{2}
\resultdef{gradrast/jeep_posefix_C_route-tl}{mid_psnr}{29.80}{0.06}{2}
\resultdef{gradrast/jeep_posefix_C_route-tl}{mid_ssim}{0.873}{0.000}{2}
\resultdef{gradrast/jeep_posefix_C_route-tl}{n_dynamic}{27542}{3123}{2}
\resultdef{gradrast/jeep_posefix_C_route-tl}{n_static}{64958}{2215}{2}
\resultdef{gradrast/jeep_posefix_C_route-tl}{psnr}{30.52}{0.03}{2}
\resultdef{gradrast/jeep_posefix_C_route-tl}{ssim}{0.880}{0.000}{2}
\resultdef{gradrast/jeep_posefix_C_route-tl}{train_minutes}{35}{2}{2}
\resultdef{gradrast/jeep_posefix_D_route-sensorOpen}{iter_ms_p50}{390}{233}{2}
\resultdef{gradrast/jeep_posefix_D_route-sensorOpen}{iter_ms_p95}{594}{433}{2}
\resultdef{gradrast/jeep_posefix_D_route-sensorOpen}{lpips}{0.077}{0.003}{2}
\resultdef{gradrast/jeep_posefix_D_route-sensorOpen}{mask_lpips}{0.155}{0.006}{2}
\resultdef{gradrast/jeep_posefix_D_route-sensorOpen}{mask_psnr}{22.92}{0.07}{2}
\resultdef{gradrast/jeep_posefix_D_route-sensorOpen}{mask_ssim}{0.632}{0.001}{2}
\resultdef{gradrast/jeep_posefix_D_route-sensorOpen}{mid_lpips}{0.090}{0.003}{2}
\resultdef{gradrast/jeep_posefix_D_route-sensorOpen}{mid_mask_lpips}{0.185}{0.004}{2}
\resultdef{gradrast/jeep_posefix_D_route-sensorOpen}{mid_mask_psnr}{21.81}{0.02}{2}
\resultdef{gradrast/jeep_posefix_D_route-sensorOpen}{mid_mask_ssim}{0.592}{0.004}{2}
\resultdef{gradrast/jeep_posefix_D_route-sensorOpen}{mid_psnr}{26.97}{0.05}{2}
\resultdef{gradrast/jeep_posefix_D_route-sensorOpen}{mid_ssim}{0.835}{0.000}{2}
\resultdef{gradrast/jeep_posefix_D_route-sensorOpen}{n_dynamic}{32183}{6160}{2}
\resultdef{gradrast/jeep_posefix_D_route-sensorOpen}{n_static}{87483}{10402}{2}
\resultdef{gradrast/jeep_posefix_D_route-sensorOpen}{psnr}{28.10}{0.08}{2}
\resultdef{gradrast/jeep_posefix_D_route-sensorOpen}{sensor_c_neg}{0.100}{0.001}{2}
\resultdef{gradrast/jeep_posefix_D_route-sensorOpen}{sensor_c_pos}{0.099}{0.001}{2}
\resultdef{gradrast/jeep_posefix_D_route-sensorOpen}{sensor_warp_max_dev}{0.292}{0.000}{2}
\resultdef{gradrast/jeep_posefix_D_route-sensorOpen}{ssim}{0.849}{0.001}{2}
\resultdef{gradrast/jeep_posefix_D_route-sensorOpen}{train_minutes}{179}{110}{2}
\resultdef{gradrast/jeep_posefix_D_route-sensorOpen-drop0}{iter_ms_p50}{234}{}{1}
\resultdef{gradrast/jeep_posefix_D_route-sensorOpen-drop0}{iter_ms_p95}{284}{}{1}
\resultdef{gradrast/jeep_posefix_D_route-sensorOpen-drop0}{lpips}{0.072}{}{1}
\resultdef{gradrast/jeep_posefix_D_route-sensorOpen-drop0}{mask_lpips}{0.152}{}{1}
\resultdef{gradrast/jeep_posefix_D_route-sensorOpen-drop0}{mask_psnr}{23.40}{}{1}
\resultdef{gradrast/jeep_posefix_D_route-sensorOpen-drop0}{mask_ssim}{0.648}{}{1}
\resultdef{gradrast/jeep_posefix_D_route-sensorOpen-drop0}{mid_lpips}{0.084}{}{1}
\resultdef{gradrast/jeep_posefix_D_route-sensorOpen-drop0}{mid_mask_lpips}{0.184}{}{1}
\resultdef{gradrast/jeep_posefix_D_route-sensorOpen-drop0}{mid_mask_psnr}{22.22}{}{1}
\resultdef{gradrast/jeep_posefix_D_route-sensorOpen-drop0}{mid_mask_ssim}{0.607}{}{1}
\resultdef{gradrast/jeep_posefix_D_route-sensorOpen-drop0}{mid_psnr}{27.24}{}{1}
\resultdef{gradrast/jeep_posefix_D_route-sensorOpen-drop0}{mid_ssim}{0.838}{}{1}
\resultdef{gradrast/jeep_posefix_D_route-sensorOpen-drop0}{n_dynamic}{23378}{}{1}
\resultdef{gradrast/jeep_posefix_D_route-sensorOpen-drop0}{n_static}{90380}{}{1}
\resultdef{gradrast/jeep_posefix_D_route-sensorOpen-drop0}{psnr}{28.41}{}{1}
\resultdef{gradrast/jeep_posefix_D_route-sensorOpen-drop0}{sensor_c_neg}{0.106}{}{1}
\resultdef{gradrast/jeep_posefix_D_route-sensorOpen-drop0}{sensor_c_pos}{0.105}{}{1}
\resultdef{gradrast/jeep_posefix_D_route-sensorOpen-drop0}{sensor_warp_max_dev}{0.163}{}{1}
\resultdef{gradrast/jeep_posefix_D_route-sensorOpen-drop0}{ssim}{0.852}{}{1}
\resultdef{gradrast/jeep_posefix_D_route-sensorOpen-drop0}{train_minutes}{103}{}{1}
\resultdef{gradrast/sunflower_C_fixedC-learned}{iter_ms_p50}{177}{}{1}
\resultdef{gradrast/sunflower_C_fixedC-learned}{iter_ms_p95}{375}{}{1}
\resultdef{gradrast/sunflower_C_fixedC-learned}{lpips}{0.060}{}{1}
\resultdef{gradrast/sunflower_C_fixedC-learned}{mask_lpips}{0.091}{}{1}
\resultdef{gradrast/sunflower_C_fixedC-learned}{mask_psnr}{23.28}{}{1}
\resultdef{gradrast/sunflower_C_fixedC-learned}{mask_ssim}{0.759}{}{1}
\resultdef{gradrast/sunflower_C_fixedC-learned}{mid_lpips}{0.070}{}{1}
\resultdef{gradrast/sunflower_C_fixedC-learned}{mid_mask_lpips}{0.118}{}{1}
\resultdef{gradrast/sunflower_C_fixedC-learned}{mid_mask_psnr}{21.73}{}{1}
\resultdef{gradrast/sunflower_C_fixedC-learned}{mid_mask_ssim}{0.734}{}{1}
\resultdef{gradrast/sunflower_C_fixedC-learned}{mid_psnr}{28.43}{}{1}
\resultdef{gradrast/sunflower_C_fixedC-learned}{mid_ssim}{0.886}{}{1}
\resultdef{gradrast/sunflower_C_fixedC-learned}{n_dynamic}{12298}{}{1}
\resultdef{gradrast/sunflower_C_fixedC-learned}{n_static}{119269}{}{1}
\resultdef{gradrast/sunflower_C_fixedC-learned}{psnr}{29.43}{}{1}
\resultdef{gradrast/sunflower_C_fixedC-learned}{ssim}{0.890}{}{1}
\resultdef{gradrast/sunflower_C_fixedC-learned}{train_minutes}{91}{}{1}
\resultdef{gradrast/sunflower_C_route-U2ctrl}{iter_ms_p50}{74}{0}{2}
\resultdef{gradrast/sunflower_C_route-U2ctrl}{iter_ms_p95}{118}{12}{2}
\resultdef{gradrast/sunflower_C_route-U2ctrl}{lpips}{0.050}{0.000}{2}
\resultdef{gradrast/sunflower_C_route-U2ctrl}{mask_lpips}{0.072}{0.001}{2}
\resultdef{gradrast/sunflower_C_route-U2ctrl}{mask_psnr}{24.60}{0.14}{2}
\resultdef{gradrast/sunflower_C_route-U2ctrl}{mask_ssim}{0.780}{0.002}{2}
\resultdef{gradrast/sunflower_C_route-U2ctrl}{mid_lpips}{0.058}{0.000}{2}
\resultdef{gradrast/sunflower_C_route-U2ctrl}{mid_mask_lpips}{0.092}{0.001}{2}
\resultdef{gradrast/sunflower_C_route-U2ctrl}{mid_mask_psnr}{23.06}{0.22}{2}
\resultdef{gradrast/sunflower_C_route-U2ctrl}{mid_mask_ssim}{0.757}{0.003}{2}
\resultdef{gradrast/sunflower_C_route-U2ctrl}{mid_psnr}{29.53}{0.16}{2}
\resultdef{gradrast/sunflower_C_route-U2ctrl}{mid_ssim}{0.891}{0.001}{2}
\resultdef{gradrast/sunflower_C_route-U2ctrl}{n_dynamic}{13086}{1276}{2}
\resultdef{gradrast/sunflower_C_route-U2ctrl}{n_static}{118100}{506}{2}
\resultdef{gradrast/sunflower_C_route-U2ctrl}{psnr}{30.38}{0.11}{2}
\resultdef{gradrast/sunflower_C_route-U2ctrl}{ssim}{0.895}{0.001}{2}
\resultdef{gradrast/sunflower_C_route-U2ctrl}{train_minutes}{35}{0}{2}
\resultdef{gradrast/sunflower_C_route-color}{iter_ms_p50}{78}{3}{2}
\resultdef{gradrast/sunflower_C_route-color}{iter_ms_p95}{116}{0}{2}
\resultdef{gradrast/sunflower_C_route-color}{lpips}{0.053}{0.000}{2}
\resultdef{gradrast/sunflower_C_route-color}{mask_lpips}{0.077}{0.001}{2}
\resultdef{gradrast/sunflower_C_route-color}{mask_psnr}{24.36}{0.10}{2}
\resultdef{gradrast/sunflower_C_route-color}{mask_ssim}{0.781}{0.003}{2}
\resultdef{gradrast/sunflower_C_route-color}{mid_lpips}{0.061}{0.000}{2}
\resultdef{gradrast/sunflower_C_route-color}{mid_mask_lpips}{0.097}{0.001}{2}
\resultdef{gradrast/sunflower_C_route-color}{mid_mask_psnr}{22.81}{0.17}{2}
\resultdef{gradrast/sunflower_C_route-color}{mid_mask_ssim}{0.757}{0.004}{2}
\resultdef{gradrast/sunflower_C_route-color}{mid_psnr}{29.09}{0.05}{2}
\resultdef{gradrast/sunflower_C_route-color}{mid_ssim}{0.888}{0.001}{2}
\resultdef{gradrast/sunflower_C_route-color}{n_dynamic}{13506}{153}{2}
\resultdef{gradrast/sunflower_C_route-color}{n_static}{122132}{1399}{2}
\resultdef{gradrast/sunflower_C_route-color}{psnr}{29.87}{0.03}{2}
\resultdef{gradrast/sunflower_C_route-color}{ssim}{0.892}{0.000}{2}
\resultdef{gradrast/sunflower_C_route-color}{train_minutes}{36}{2}{2}
\resultdef{gradrast/sunflower_C_route-motion}{iter_ms_p50}{79}{3}{2}
\resultdef{gradrast/sunflower_C_route-motion}{iter_ms_p95}{117}{1}{2}
\resultdef{gradrast/sunflower_C_route-motion}{lpips}{0.053}{0.000}{2}
\resultdef{gradrast/sunflower_C_route-motion}{mask_lpips}{0.081}{0.002}{2}
\resultdef{gradrast/sunflower_C_route-motion}{mask_psnr}{22.86}{0.07}{2}
\resultdef{gradrast/sunflower_C_route-motion}{mask_ssim}{0.740}{0.001}{2}
\resultdef{gradrast/sunflower_C_route-motion}{mid_lpips}{0.061}{0.001}{2}
\resultdef{gradrast/sunflower_C_route-motion}{mid_mask_lpips}{0.099}{0.003}{2}
\resultdef{gradrast/sunflower_C_route-motion}{mid_mask_psnr}{21.47}{0.13}{2}
\resultdef{gradrast/sunflower_C_route-motion}{mid_mask_ssim}{0.713}{0.002}{2}
\resultdef{gradrast/sunflower_C_route-motion}{mid_psnr}{28.74}{0.05}{2}
\resultdef{gradrast/sunflower_C_route-motion}{mid_ssim}{0.885}{0.000}{2}
\resultdef{gradrast/sunflower_C_route-motion}{n_dynamic}{12090}{1650}{2}
\resultdef{gradrast/sunflower_C_route-motion}{n_static}{90433}{3360}{2}
\resultdef{gradrast/sunflower_C_route-motion}{psnr}{29.53}{0.02}{2}
\resultdef{gradrast/sunflower_C_route-motion}{ssim}{0.889}{0.000}{2}
\resultdef{gradrast/sunflower_C_route-motion}{train_minutes}{36}{1}{2}
\resultdef{gradrast/sunflower_C_route-sensorOpen}{iter_ms_p50}{246}{112}{2}
\resultdef{gradrast/sunflower_C_route-sensorOpen}{iter_ms_p95}{377}{247}{2}
\resultdef{gradrast/sunflower_C_route-sensorOpen}{lpips}{0.041}{0.001}{2}
\resultdef{gradrast/sunflower_C_route-sensorOpen}{mask_lpips}{0.063}{0.004}{2}
\resultdef{gradrast/sunflower_C_route-sensorOpen}{mask_psnr}{24.87}{0.10}{2}
\resultdef{gradrast/sunflower_C_route-sensorOpen}{mask_ssim}{0.783}{0.004}{2}
\resultdef{gradrast/sunflower_C_route-sensorOpen}{mid_lpips}{0.048}{0.001}{2}
\resultdef{gradrast/sunflower_C_route-sensorOpen}{mid_mask_lpips}{0.080}{0.003}{2}
\resultdef{gradrast/sunflower_C_route-sensorOpen}{mid_mask_psnr}{23.32}{0.18}{2}
\resultdef{gradrast/sunflower_C_route-sensorOpen}{mid_mask_ssim}{0.760}{0.005}{2}
\resultdef{gradrast/sunflower_C_route-sensorOpen}{mid_psnr}{29.92}{0.09}{2}
\resultdef{gradrast/sunflower_C_route-sensorOpen}{mid_ssim}{0.893}{0.001}{2}
\resultdef{gradrast/sunflower_C_route-sensorOpen}{n_dynamic}{12594}{575}{2}
\resultdef{gradrast/sunflower_C_route-sensorOpen}{n_static}{117672}{1266}{2}
\resultdef{gradrast/sunflower_C_route-sensorOpen}{psnr}{30.72}{0.03}{2}
\resultdef{gradrast/sunflower_C_route-sensorOpen}{sensor_c_neg}{0.115}{0.001}{2}
\resultdef{gradrast/sunflower_C_route-sensorOpen}{sensor_c_pos}{0.115}{0.001}{2}
\resultdef{gradrast/sunflower_C_route-sensorOpen}{sensor_warp_max_dev}{0.239}{0.000}{2}
\resultdef{gradrast/sunflower_C_route-sensorOpen}{ssim}{0.897}{0.000}{2}
\resultdef{gradrast/sunflower_C_route-sensorOpen}{train_minutes}{117}{59}{2}
\resultdef{gradrast/sunflower_C_route-sensorOpen-drop0}{iter_ms_p50}{248}{}{1}
\resultdef{gradrast/sunflower_C_route-sensorOpen-drop0}{iter_ms_p95}{299}{}{1}
\resultdef{gradrast/sunflower_C_route-sensorOpen-drop0}{lpips}{0.045}{}{1}
\resultdef{gradrast/sunflower_C_route-sensorOpen-drop0}{mask_lpips}{0.067}{}{1}
\resultdef{gradrast/sunflower_C_route-sensorOpen-drop0}{mask_psnr}{25.56}{}{1}
\resultdef{gradrast/sunflower_C_route-sensorOpen-drop0}{mask_ssim}{0.802}{}{1}
\resultdef{gradrast/sunflower_C_route-sensorOpen-drop0}{mid_lpips}{0.050}{}{1}
\resultdef{gradrast/sunflower_C_route-sensorOpen-drop0}{mid_mask_lpips}{0.078}{}{1}
\resultdef{gradrast/sunflower_C_route-sensorOpen-drop0}{mid_mask_psnr}{24.49}{}{1}
\resultdef{gradrast/sunflower_C_route-sensorOpen-drop0}{mid_mask_ssim}{0.788}{}{1}
\resultdef{gradrast/sunflower_C_route-sensorOpen-drop0}{mid_psnr}{30.43}{}{1}
\resultdef{gradrast/sunflower_C_route-sensorOpen-drop0}{mid_ssim}{0.896}{}{1}
\resultdef{gradrast/sunflower_C_route-sensorOpen-drop0}{n_dynamic}{13142}{}{1}
\resultdef{gradrast/sunflower_C_route-sensorOpen-drop0}{n_static}{113546}{}{1}
\resultdef{gradrast/sunflower_C_route-sensorOpen-drop0}{psnr}{30.94}{}{1}
\resultdef{gradrast/sunflower_C_route-sensorOpen-drop0}{sensor_c_neg}{0.122}{}{1}
\resultdef{gradrast/sunflower_C_route-sensorOpen-drop0}{sensor_c_pos}{0.122}{}{1}
\resultdef{gradrast/sunflower_C_route-sensorOpen-drop0}{sensor_warp_max_dev}{0.127}{}{1}
\resultdef{gradrast/sunflower_C_route-sensorOpen-drop0}{ssim}{0.898}{}{1}
\resultdef{gradrast/sunflower_C_route-sensorOpen-drop0}{train_minutes}{109}{}{1}
\resultdef{gradrast/sunflower_C_route-tl}{iter_ms_p50}{75}{1}{2}
\resultdef{gradrast/sunflower_C_route-tl}{iter_ms_p95}{111}{1}{2}
\resultdef{gradrast/sunflower_C_route-tl}{lpips}{0.052}{0.000}{2}
\resultdef{gradrast/sunflower_C_route-tl}{mask_lpips}{0.078}{0.001}{2}
\resultdef{gradrast/sunflower_C_route-tl}{mask_psnr}{24.34}{0.31}{2}
\resultdef{gradrast/sunflower_C_route-tl}{mask_ssim}{0.780}{0.007}{2}
\resultdef{gradrast/sunflower_C_route-tl}{mid_lpips}{0.060}{0.001}{2}
\resultdef{gradrast/sunflower_C_route-tl}{mid_mask_lpips}{0.099}{0.002}{2}
\resultdef{gradrast/sunflower_C_route-tl}{mid_mask_psnr}{22.78}{0.47}{2}
\resultdef{gradrast/sunflower_C_route-tl}{mid_mask_ssim}{0.757}{0.010}{2}
\resultdef{gradrast/sunflower_C_route-tl}{mid_psnr}{29.39}{0.26}{2}
\resultdef{gradrast/sunflower_C_route-tl}{mid_ssim}{0.891}{0.002}{2}
\resultdef{gradrast/sunflower_C_route-tl}{n_dynamic}{14099}{2913}{2}
\resultdef{gradrast/sunflower_C_route-tl}{n_static}{121244}{6740}{2}
\resultdef{gradrast/sunflower_C_route-tl}{psnr}{30.25}{0.16}{2}
\resultdef{gradrast/sunflower_C_route-tl}{ssim}{0.895}{0.001}{2}
\resultdef{gradrast/sunflower_C_route-tl}{train_minutes}{35}{1}{2}
\resultdef{gradrast/sunflower_C_rowTL32}{iter_ms_p50}{400}{}{1}
\resultdef{gradrast/sunflower_C_rowTL32}{iter_ms_p95}{734}{}{1}
\resultdef{gradrast/sunflower_C_rowTL32}{lpips}{0.041}{}{1}
\resultdef{gradrast/sunflower_C_rowTL32}{mask_lpips}{0.064}{}{1}
\resultdef{gradrast/sunflower_C_rowTL32}{mask_psnr}{24.80}{}{1}
\resultdef{gradrast/sunflower_C_rowTL32}{mask_ssim}{0.781}{}{1}
\resultdef{gradrast/sunflower_C_rowTL32}{mid_lpips}{0.049}{}{1}
\resultdef{gradrast/sunflower_C_rowTL32}{mid_mask_lpips}{0.083}{}{1}
\resultdef{gradrast/sunflower_C_rowTL32}{mid_mask_psnr}{23.18}{}{1}
\resultdef{gradrast/sunflower_C_rowTL32}{mid_mask_ssim}{0.755}{}{1}
\resultdef{gradrast/sunflower_C_rowTL32}{mid_psnr}{29.81}{}{1}
\resultdef{gradrast/sunflower_C_rowTL32}{mid_ssim}{0.892}{}{1}
\resultdef{gradrast/sunflower_C_rowTL32}{n_dynamic}{21662}{}{1}
\resultdef{gradrast/sunflower_C_rowTL32}{n_static}{114066}{}{1}
\resultdef{gradrast/sunflower_C_rowTL32}{psnr}{30.67}{}{1}
\resultdef{gradrast/sunflower_C_rowTL32}{sensor_c_neg}{0.115}{}{1}
\resultdef{gradrast/sunflower_C_rowTL32}{sensor_c_pos}{0.115}{}{1}
\resultdef{gradrast/sunflower_C_rowTL32}{sensor_warp_max_dev}{0.239}{}{1}
\resultdef{gradrast/sunflower_C_rowTL32}{ssim}{0.896}{}{1}
\resultdef{gradrast/sunflower_C_rowTL32}{train_minutes}{191}{}{1}
\resultdef{gradrast/sunflower_C_rowTL32_r2}{iter_ms_p50}{430}{}{1}
\resultdef{gradrast/sunflower_C_rowTL32_r2}{iter_ms_p95}{672}{}{1}
\resultdef{gradrast/sunflower_C_rowTL32_r2}{lpips}{0.045}{}{1}
\resultdef{gradrast/sunflower_C_rowTL32_r2}{mask_lpips}{0.074}{}{1}
\resultdef{gradrast/sunflower_C_rowTL32_r2}{mask_psnr}{24.39}{}{1}
\resultdef{gradrast/sunflower_C_rowTL32_r2}{mask_ssim}{0.779}{}{1}
\resultdef{gradrast/sunflower_C_rowTL32_r2}{mid_lpips}{0.053}{}{1}
\resultdef{gradrast/sunflower_C_rowTL32_r2}{mid_mask_lpips}{0.094}{}{1}
\resultdef{gradrast/sunflower_C_rowTL32_r2}{mid_mask_psnr}{22.88}{}{1}
\resultdef{gradrast/sunflower_C_rowTL32_r2}{mid_mask_ssim}{0.754}{}{1}
\resultdef{gradrast/sunflower_C_rowTL32_r2}{mid_psnr}{29.64}{}{1}
\resultdef{gradrast/sunflower_C_rowTL32_r2}{mid_ssim}{0.892}{}{1}
\resultdef{gradrast/sunflower_C_rowTL32_r2}{n_dynamic}{17727}{}{1}
\resultdef{gradrast/sunflower_C_rowTL32_r2}{n_static}{120853}{}{1}
\resultdef{gradrast/sunflower_C_rowTL32_r2}{psnr}{30.45}{}{1}
\resultdef{gradrast/sunflower_C_rowTL32_r2}{sensor_c_neg}{0.115}{}{1}
\resultdef{gradrast/sunflower_C_rowTL32_r2}{sensor_c_pos}{0.115}{}{1}
\resultdef{gradrast/sunflower_C_rowTL32_r2}{sensor_warp_max_dev}{0.240}{}{1}
\resultdef{gradrast/sunflower_C_rowTL32_r2}{ssim}{0.896}{}{1}
\resultdef{gradrast/sunflower_C_rowTL32_r2}{train_minutes}{192}{}{1}
\resultdef{gradrast/sunflower_C_sensorOpen-nH3}{iter_ms_p50}{262}{}{1}
\resultdef{gradrast/sunflower_C_sensorOpen-nH3}{iter_ms_p95}{449}{}{1}
\resultdef{gradrast/sunflower_C_sensorOpen-nH3}{lpips}{0.042}{}{1}
\resultdef{gradrast/sunflower_C_sensorOpen-nH3}{mask_lpips}{0.065}{}{1}
\resultdef{gradrast/sunflower_C_sensorOpen-nH3}{mask_psnr}{24.87}{}{1}
\resultdef{gradrast/sunflower_C_sensorOpen-nH3}{mask_ssim}{0.782}{}{1}
\resultdef{gradrast/sunflower_C_sensorOpen-nH3}{mid_lpips}{0.050}{}{1}
\resultdef{gradrast/sunflower_C_sensorOpen-nH3}{mid_mask_lpips}{0.084}{}{1}
\resultdef{gradrast/sunflower_C_sensorOpen-nH3}{mid_mask_psnr}{23.23}{}{1}
\resultdef{gradrast/sunflower_C_sensorOpen-nH3}{mid_mask_ssim}{0.757}{}{1}
\resultdef{gradrast/sunflower_C_sensorOpen-nH3}{mid_psnr}{29.84}{}{1}
\resultdef{gradrast/sunflower_C_sensorOpen-nH3}{mid_ssim}{0.893}{}{1}
\resultdef{gradrast/sunflower_C_sensorOpen-nH3}{n_dynamic}{13076}{}{1}
\resultdef{gradrast/sunflower_C_sensorOpen-nH3}{n_static}{112826}{}{1}
\resultdef{gradrast/sunflower_C_sensorOpen-nH3}{psnr}{30.71}{}{1}
\resultdef{gradrast/sunflower_C_sensorOpen-nH3}{sensor_c_neg}{0.115}{}{1}
\resultdef{gradrast/sunflower_C_sensorOpen-nH3}{sensor_c_pos}{0.115}{}{1}
\resultdef{gradrast/sunflower_C_sensorOpen-nH3}{sensor_warp_max_dev}{0.240}{}{1}
\resultdef{gradrast/sunflower_C_sensorOpen-nH3}{ssim}{0.896}{}{1}
\resultdef{gradrast/sunflower_C_sensorOpen-nH3}{train_minutes}{126}{}{1}
\resultdef{gradrast/sunflower_D_route-sensorOpen}{iter_ms_p50}{345}{145}{2}
\resultdef{gradrast/sunflower_D_route-sensorOpen}{iter_ms_p95}{547}{369}{2}
\resultdef{gradrast/sunflower_D_route-sensorOpen}{lpips}{0.097}{0.002}{2}
\resultdef{gradrast/sunflower_D_route-sensorOpen}{mask_lpips}{0.191}{0.002}{2}
\resultdef{gradrast/sunflower_D_route-sensorOpen}{mask_psnr}{19.83}{0.02}{2}
\resultdef{gradrast/sunflower_D_route-sensorOpen}{mask_ssim}{0.676}{0.003}{2}
\resultdef{gradrast/sunflower_D_route-sensorOpen}{mid_lpips}{0.111}{0.000}{2}
\resultdef{gradrast/sunflower_D_route-sensorOpen}{mid_mask_lpips}{0.216}{0.002}{2}
\resultdef{gradrast/sunflower_D_route-sensorOpen}{mid_mask_psnr}{19.17}{0.18}{2}
\resultdef{gradrast/sunflower_D_route-sensorOpen}{mid_mask_ssim}{0.665}{0.001}{2}
\resultdef{gradrast/sunflower_D_route-sensorOpen}{mid_psnr}{26.39}{0.07}{2}
\resultdef{gradrast/sunflower_D_route-sensorOpen}{mid_ssim}{0.862}{0.001}{2}
\resultdef{gradrast/sunflower_D_route-sensorOpen}{n_dynamic}{5784}{448}{2}
\resultdef{gradrast/sunflower_D_route-sensorOpen}{n_static}{141322}{2003}{2}
\resultdef{gradrast/sunflower_D_route-sensorOpen}{psnr}{27.01}{0.00}{2}
\resultdef{gradrast/sunflower_D_route-sensorOpen}{sensor_c_neg}{0.107}{0.000}{2}
\resultdef{gradrast/sunflower_D_route-sensorOpen}{sensor_c_pos}{0.107}{0.000}{2}
\resultdef{gradrast/sunflower_D_route-sensorOpen}{sensor_warp_max_dev}{0.273}{0.005}{2}
\resultdef{gradrast/sunflower_D_route-sensorOpen}{ssim}{0.868}{0.001}{2}
\resultdef{gradrast/sunflower_D_route-sensorOpen}{train_minutes}{160}{76}{2}
\resultdef{gradrast/sunflower_D_route-sensorOpen-drop0}{iter_ms_p50}{244}{}{1}
\resultdef{gradrast/sunflower_D_route-sensorOpen-drop0}{iter_ms_p95}{287}{}{1}
\resultdef{gradrast/sunflower_D_route-sensorOpen-drop0}{lpips}{0.100}{}{1}
\resultdef{gradrast/sunflower_D_route-sensorOpen-drop0}{mask_lpips}{0.188}{}{1}
\resultdef{gradrast/sunflower_D_route-sensorOpen-drop0}{mask_psnr}{20.24}{}{1}
\resultdef{gradrast/sunflower_D_route-sensorOpen-drop0}{mask_ssim}{0.688}{}{1}
\resultdef{gradrast/sunflower_D_route-sensorOpen-drop0}{mid_lpips}{0.111}{}{1}
\resultdef{gradrast/sunflower_D_route-sensorOpen-drop0}{mid_mask_lpips}{0.208}{}{1}
\resultdef{gradrast/sunflower_D_route-sensorOpen-drop0}{mid_mask_psnr}{19.87}{}{1}
\resultdef{gradrast/sunflower_D_route-sensorOpen-drop0}{mid_mask_ssim}{0.683}{}{1}
\resultdef{gradrast/sunflower_D_route-sensorOpen-drop0}{mid_psnr}{26.74}{}{1}
\resultdef{gradrast/sunflower_D_route-sensorOpen-drop0}{mid_ssim}{0.864}{}{1}
\resultdef{gradrast/sunflower_D_route-sensorOpen-drop0}{n_dynamic}{7102}{}{1}
\resultdef{gradrast/sunflower_D_route-sensorOpen-drop0}{n_static}{141272}{}{1}
\resultdef{gradrast/sunflower_D_route-sensorOpen-drop0}{psnr}{27.08}{}{1}
\resultdef{gradrast/sunflower_D_route-sensorOpen-drop0}{sensor_c_neg}{0.114}{}{1}
\resultdef{gradrast/sunflower_D_route-sensorOpen-drop0}{sensor_c_pos}{0.114}{}{1}
\resultdef{gradrast/sunflower_D_route-sensorOpen-drop0}{sensor_warp_max_dev}{0.141}{}{1}
\resultdef{gradrast/sunflower_D_route-sensorOpen-drop0}{ssim}{0.868}{}{1}
\resultdef{gradrast/sunflower_D_route-sensorOpen-drop0}{train_minutes}{107}{}{1}
\resultdef{heldout/4dgs/bird}{tides_lnn}{0.389}{}{1}
\resultdef{heldout/4dgs/bird}{tides_ratio}{1.03}{}{1}
\resultdef{heldout/4dgs/excavator}{tides_lnn}{0.453}{}{1}
\resultdef{heldout/4dgs/excavator}{tides_ratio}{1.00}{}{1}
\resultdef{heldout/4dgs/jeep_posefix}{tides_lnn}{0.321}{}{1}
\resultdef{heldout/4dgs/jeep_posefix}{tides_ratio}{1.02}{}{1}
\resultdef{heldout/4dgs/sunflower}{tides_lnn}{0.273}{}{1}
\resultdef{heldout/4dgs/sunflower}{tides_ratio}{1.01}{}{1}
\resultdef{heldout/ed3dgs/bird}{tides_lnn}{0.314}{0.009}{3}
\resultdef{heldout/ed3dgs/bird}{tides_ratio}{0.99}{0.02}{3}
\resultdef{heldout/ed3dgs/excavator}{tides_lnn}{0.363}{0.010}{3}
\resultdef{heldout/ed3dgs/excavator}{tides_ratio}{0.96}{0.05}{3}
\resultdef{heldout/ed3dgs/jeep_posefix}{tides_lnn}{0.272}{0.005}{2}
\resultdef{heldout/ed3dgs/jeep_posefix}{tides_ratio}{1.02}{0.01}{2}
\resultdef{heldout/ed3dgs/sunflower}{tides_lnn}{0.277}{0.008}{3}
\resultdef{heldout/ed3dgs/sunflower}{tides_ratio}{0.98}{0.05}{3}
\resultdef{heldout/final/bird}{tides_lnn}{0.251}{0.003}{2}
\resultdef{heldout/final/bird}{tides_ratio}{1.00}{0.01}{2}
\resultdef{heldout/final/excavator}{tides_lnn}{0.322}{0.009}{2}
\resultdef{heldout/final/excavator}{tides_ratio}{0.92}{0.01}{2}
\resultdef{heldout/final/jeep_posefix}{tides_lnn}{0.236}{0.002}{2}
\resultdef{heldout/final/jeep_posefix}{tides_ratio}{1.01}{0.00}{2}
\resultdef{heldout/final/sunflower}{tides_lnn}{0.222}{0.002}{2}
\resultdef{heldout/final/sunflower}{tides_ratio}{1.01}{0.00}{2}
\resultdef{heldout/ours_lr/bird}{tides_lnn}{0.272}{0.005}{2}
\resultdef{heldout/ours_lr/bird}{tides_ratio}{0.62}{0.02}{2}
\resultdef{heldout/ours_lr/excavator}{tides_lnn}{0.324}{0.010}{2}
\resultdef{heldout/ours_lr/excavator}{tides_ratio}{0.92}{0.00}{2}
\resultdef{heldout/ours_lr/jeep_posefix}{tides_lnn}{0.251}{0.001}{2}
\resultdef{heldout/ours_lr/jeep_posefix}{tides_ratio}{0.68}{0.01}{2}
\resultdef{heldout/ours_lr/sunflower}{tides_lnn}{0.231}{0.002}{2}
\resultdef{heldout/ours_lr/sunflower}{tides_ratio}{0.76}{0.00}{2}
\resultdef{heldout/replay/bird}{tides_lnn}{0.293}{}{2}
\resultdef{heldout/replay/bird}{tides_ratio}{1.01}{}{2}
\resultdef{heldout/replay/excavator}{tides_lnn}{0.264}{}{2}
\resultdef{heldout/replay/excavator}{tides_ratio}{1.00}{}{2}
\resultdef{heldout/replay/jeep_posefix}{tides_lnn}{0.240}{}{2}
\resultdef{heldout/replay/jeep_posefix}{tides_ratio}{1.01}{}{2}
\resultdef{heldout/replay/sunflower}{tides_lnn}{0.239}{}{2}
\resultdef{heldout/replay/sunflower}{tides_ratio}{1.01}{}{2}
\resultdef{heldout/rgb/bird}{tides_lnn}{0.450}{0.008}{2}
\resultdef{heldout/rgb/bird}{tides_ratio}{1.04}{0.01}{2}
\resultdef{heldout/rgb/excavator}{tides_lnn}{0.531}{0.026}{2}
\resultdef{heldout/rgb/excavator}{tides_ratio}{0.98}{0.05}{2}
\resultdef{heldout/rgb/jeep_posefix}{tides_lnn}{0.489}{0.032}{2}
\resultdef{heldout/rgb/jeep_posefix}{tides_ratio}{1.02}{0.06}{2}
\resultdef{heldout/rgb/sunflower}{tides_lnn}{0.293}{0.006}{2}
\resultdef{heldout/rgb/sunflower}{tides_ratio}{1.03}{0.02}{2}
\resultdef{holes/bird_C_U2ctrl-drop0}{iter_ms_p50}{166}{}{1}
\resultdef{holes/bird_C_U2ctrl-drop0}{iter_ms_p95}{330}{}{1}
\resultdef{holes/bird_C_U2ctrl-drop0}{lpips}{0.055}{}{1}
\resultdef{holes/bird_C_U2ctrl-drop0}{mask_lpips}{0.110}{}{1}
\resultdef{holes/bird_C_U2ctrl-drop0}{mask_psnr}{27.25}{}{1}
\resultdef{holes/bird_C_U2ctrl-drop0}{mask_ssim}{0.769}{}{1}
\resultdef{holes/bird_C_U2ctrl-drop0}{mid_lpips}{0.060}{}{1}
\resultdef{holes/bird_C_U2ctrl-drop0}{mid_mask_lpips}{0.127}{}{1}
\resultdef{holes/bird_C_U2ctrl-drop0}{mid_mask_psnr}{26.13}{}{1}
\resultdef{holes/bird_C_U2ctrl-drop0}{mid_mask_ssim}{0.751}{}{1}
\resultdef{holes/bird_C_U2ctrl-drop0}{mid_psnr}{32.51}{}{1}
\resultdef{holes/bird_C_U2ctrl-drop0}{mid_ssim}{0.897}{}{1}
\resultdef{holes/bird_C_U2ctrl-drop0}{n_dynamic}{41163}{}{1}
\resultdef{holes/bird_C_U2ctrl-drop0}{n_static}{57700}{}{1}
\resultdef{holes/bird_C_U2ctrl-drop0}{psnr}{33.33}{}{1}
\resultdef{holes/bird_C_U2ctrl-drop0}{ssim}{0.901}{}{1}
\resultdef{holes/bird_C_U2ctrl-drop0}{train_minutes}{79}{}{1}
\resultdef{holes/syntheagle4s_C_holes_3cam}{iter_ms_p50}{56}{}{1}
\resultdef{holes/syntheagle4s_C_holes_3cam}{iter_ms_p95}{143}{}{1}
\resultdef{holes/syntheagle4s_C_holes_3cam}{lpips}{0.013}{}{1}
\resultdef{holes/syntheagle4s_C_holes_3cam}{mask_lpips}{0.115}{}{1}
\resultdef{holes/syntheagle4s_C_holes_3cam}{mask_psnr}{19.92}{}{1}
\resultdef{holes/syntheagle4s_C_holes_3cam}{mask_ssim}{0.776}{}{1}
\resultdef{holes/syntheagle4s_C_holes_3cam}{mid_lpips}{0.014}{}{1}
\resultdef{holes/syntheagle4s_C_holes_3cam}{mid_mask_lpips}{0.125}{}{1}
\resultdef{holes/syntheagle4s_C_holes_3cam}{mid_mask_psnr}{18.89}{}{1}
\resultdef{holes/syntheagle4s_C_holes_3cam}{mid_mask_ssim}{0.731}{}{1}
\resultdef{holes/syntheagle4s_C_holes_3cam}{mid_psnr}{31.96}{}{1}
\resultdef{holes/syntheagle4s_C_holes_3cam}{mid_ssim}{0.986}{}{1}
\resultdef{holes/syntheagle4s_C_holes_3cam}{n_dynamic}{15407}{}{1}
\resultdef{holes/syntheagle4s_C_holes_3cam}{n_static}{356101}{}{1}
\resultdef{holes/syntheagle4s_C_holes_3cam}{psnr}{33.00}{}{1}
\resultdef{holes/syntheagle4s_C_holes_3cam}{ssim}{0.989}{}{1}
\resultdef{holes/syntheagle4s_C_holes_3cam}{train_minutes}{32}{}{1}
\resultdef{horizon/bird_C_h10}{tides_lnn}{0.266}{0.004}{3}
\resultdef{horizon/bird_C_h10}{tides_ratio}{0.89}{0.01}{3}
\resultdef{horizon/bird_C_h25}{tides_lnn}{0.285}{0.005}{3}
\resultdef{horizon/bird_C_h25}{tides_ratio}{0.81}{0.01}{3}
\resultdef{horizon/bird_C_h50}{tides_lnn}{0.315}{0.002}{3}
\resultdef{horizon/bird_C_h50}{tides_ratio}{0.81}{0.03}{3}
\resultdef{horizon/excavator_C_h50}{tides_lnn}{0.381}{0.012}{3}
\resultdef{horizon/excavator_C_h50}{tides_ratio}{0.73}{0.03}{3}
\resultdef{horizon/jeep_posefix_C_h50}{tides_lnn}{0.288}{0.005}{3}
\resultdef{horizon/jeep_posefix_C_h50}{tides_ratio}{0.94}{0.05}{3}
\resultdef{horizon/persist/bird_C_h10}{tides_lnn}{0.300}{}{2}
\resultdef{horizon/persist/bird_C_h10}{tides_ratio}{1.00}{}{2}
\resultdef{horizon/persist/bird_C_h25}{tides_lnn}{0.440}{}{2}
\resultdef{horizon/persist/bird_C_h25}{tides_ratio}{1.02}{}{2}
\resultdef{horizon/persist/bird_C_h50}{tides_lnn}{0.554}{}{2}
\resultdef{horizon/persist/bird_C_h50}{tides_ratio}{1.02}{}{2}
\resultdef{horizon/persist/excavator_C_h50}{tides_lnn}{0.690}{}{2}
\resultdef{horizon/persist/excavator_C_h50}{tides_ratio}{0.98}{}{2}
\resultdef{horizon/persist/jeep_posefix_C_h50}{tides_lnn}{0.526}{}{2}
\resultdef{horizon/persist/jeep_posefix_C_h50}{tides_ratio}{0.98}{}{2}
\resultdef{horizon/persist/sunflower_C_h50}{tides_lnn}{0.554}{}{2}
\resultdef{horizon/persist/sunflower_C_h50}{tides_ratio}{1.03}{}{2}
\resultdef{horizon/sunflower_C_h50}{tides_lnn}{0.207}{0.003}{3}
\resultdef{horizon/sunflower_C_h50}{tides_ratio}{0.93}{0.00}{3}
\resultdef{jeep_A_bases}{iter_ms_p50}{23}{0}{3}
\resultdef{jeep_A_bases}{iter_ms_p95}{32}{1}{3}
\resultdef{jeep_A_bases}{lpips}{0.067}{0.001}{3}
\resultdef{jeep_A_bases}{mask_lpips}{0.166}{0.004}{3}
\resultdef{jeep_A_bases}{mask_psnr}{22.88}{0.25}{3}
\resultdef{jeep_A_bases}{mask_ssim}{0.654}{0.010}{3}
\resultdef{jeep_A_bases}{mid_lpips}{0.067}{0.001}{3}
\resultdef{jeep_A_bases}{mid_mask_lpips}{0.167}{0.005}{3}
\resultdef{jeep_A_bases}{mid_mask_psnr}{22.84}{0.22}{3}
\resultdef{jeep_A_bases}{mid_mask_ssim}{0.652}{0.010}{3}
\resultdef{jeep_A_bases}{mid_psnr}{29.03}{0.12}{3}
\resultdef{jeep_A_bases}{mid_ssim}{0.863}{0.003}{3}
\resultdef{jeep_A_bases}{n_dynamic}{64889}{4704}{3}
\resultdef{jeep_A_bases}{n_static}{73979}{2613}{3}
\resultdef{jeep_A_bases}{psnr}{29.03}{0.10}{3}
\resultdef{jeep_A_bases}{ssim}{0.864}{0.003}{3}
\resultdef{jeep_A_bases}{train_minutes}{12}{0}{3}
\resultdef{jeep_A_bases-evhuber}{iter_ms_p50}{91}{1}{3}
\resultdef{jeep_A_bases-evhuber}{iter_ms_p95}{132}{6}{3}
\resultdef{jeep_A_bases-evhuber}{lpips}{0.055}{0.004}{3}
\resultdef{jeep_A_bases-evhuber}{mask_lpips}{0.133}{0.015}{3}
\resultdef{jeep_A_bases-evhuber}{mask_psnr}{25.05}{0.44}{3}
\resultdef{jeep_A_bases-evhuber}{mask_ssim}{0.735}{0.012}{3}
\resultdef{jeep_A_bases-evhuber}{mid_lpips}{0.055}{0.005}{3}
\resultdef{jeep_A_bases-evhuber}{mid_mask_lpips}{0.132}{0.015}{3}
\resultdef{jeep_A_bases-evhuber}{mid_mask_psnr}{25.19}{0.44}{3}
\resultdef{jeep_A_bases-evhuber}{mid_mask_ssim}{0.739}{0.012}{3}
\resultdef{jeep_A_bases-evhuber}{mid_psnr}{30.83}{0.37}{3}
\resultdef{jeep_A_bases-evhuber}{mid_ssim}{0.886}{0.003}{3}
\resultdef{jeep_A_bases-evhuber}{n_dynamic}{74773}{5095}{3}
\resultdef{jeep_A_bases-evhuber}{n_static}{76723}{6433}{3}
\resultdef{jeep_A_bases-evhuber}{psnr}{30.74}{0.37}{3}
\resultdef{jeep_A_bases-evhuber}{ssim}{0.886}{0.003}{3}
\resultdef{jeep_A_bases-evhuber}{train_minutes}{42}{1}{3}
\resultdef{jeep_A_bases-evhuber-cgrad}{iter_ms_p50}{92}{2}{3}
\resultdef{jeep_A_bases-evhuber-cgrad}{iter_ms_p95}{131}{7}{3}
\resultdef{jeep_A_bases-evhuber-cgrad}{lpips}{0.057}{0.002}{3}
\resultdef{jeep_A_bases-evhuber-cgrad}{mask_lpips}{0.135}{0.003}{3}
\resultdef{jeep_A_bases-evhuber-cgrad}{mask_psnr}{25.21}{0.20}{3}
\resultdef{jeep_A_bases-evhuber-cgrad}{mask_ssim}{0.737}{0.002}{3}
\resultdef{jeep_A_bases-evhuber-cgrad}{mid_lpips}{0.057}{0.002}{3}
\resultdef{jeep_A_bases-evhuber-cgrad}{mid_mask_lpips}{0.135}{0.003}{3}
\resultdef{jeep_A_bases-evhuber-cgrad}{mid_mask_psnr}{25.33}{0.21}{3}
\resultdef{jeep_A_bases-evhuber-cgrad}{mid_mask_ssim}{0.740}{0.002}{3}
\resultdef{jeep_A_bases-evhuber-cgrad}{mid_psnr}{30.85}{0.06}{3}
\resultdef{jeep_A_bases-evhuber-cgrad}{mid_ssim}{0.885}{0.001}{3}
\resultdef{jeep_A_bases-evhuber-cgrad}{n_dynamic}{70632}{4725}{3}
\resultdef{jeep_A_bases-evhuber-cgrad}{n_static}{80039}{6016}{3}
\resultdef{jeep_A_bases-evhuber-cgrad}{psnr}{30.77}{0.03}{3}
\resultdef{jeep_A_bases-evhuber-cgrad}{ssim}{0.885}{0.000}{3}
\resultdef{jeep_A_bases-evhuber-cgrad}{train_minutes}{42}{1}{3}
\resultdef{jeep_A_bases-evtides}{iter_ms_p50}{98}{2}{3}
\resultdef{jeep_A_bases-evtides}{iter_ms_p95}{146}{8}{3}
\resultdef{jeep_A_bases-evtides}{lpips}{0.064}{0.003}{3}
\resultdef{jeep_A_bases-evtides}{mask_lpips}{0.156}{0.012}{3}
\resultdef{jeep_A_bases-evtides}{mask_psnr}{25.45}{0.24}{3}
\resultdef{jeep_A_bases-evtides}{mask_ssim}{0.734}{0.003}{3}
\resultdef{jeep_A_bases-evtides}{mid_lpips}{0.063}{0.003}{3}
\resultdef{jeep_A_bases-evtides}{mid_mask_lpips}{0.155}{0.012}{3}
\resultdef{jeep_A_bases-evtides}{mid_mask_psnr}{25.64}{0.25}{3}
\resultdef{jeep_A_bases-evtides}{mid_mask_ssim}{0.740}{0.003}{3}
\resultdef{jeep_A_bases-evtides}{mid_psnr}{30.89}{0.09}{3}
\resultdef{jeep_A_bases-evtides}{mid_ssim}{0.885}{0.001}{3}
\resultdef{jeep_A_bases-evtides}{n_dynamic}{74206}{2959}{3}
\resultdef{jeep_A_bases-evtides}{n_static}{71775}{3538}{3}
\resultdef{jeep_A_bases-evtides}{psnr}{30.74}{0.08}{3}
\resultdef{jeep_A_bases-evtides}{ssim}{0.884}{0.001}{3}
\resultdef{jeep_A_bases-evtides}{train_minutes}{45}{1}{3}
\resultdef{jeep_A_bases-evtides-cgrad}{iter_ms_p50}{98}{4}{3}
\resultdef{jeep_A_bases-evtides-cgrad}{iter_ms_p95}{146}{12}{3}
\resultdef{jeep_A_bases-evtides-cgrad}{lpips}{0.062}{0.001}{3}
\resultdef{jeep_A_bases-evtides-cgrad}{mask_lpips}{0.157}{0.010}{3}
\resultdef{jeep_A_bases-evtides-cgrad}{mask_psnr}{25.32}{0.21}{3}
\resultdef{jeep_A_bases-evtides-cgrad}{mask_ssim}{0.731}{0.007}{3}
\resultdef{jeep_A_bases-evtides-cgrad}{mid_lpips}{0.062}{0.001}{3}
\resultdef{jeep_A_bases-evtides-cgrad}{mid_mask_lpips}{0.156}{0.010}{3}
\resultdef{jeep_A_bases-evtides-cgrad}{mid_mask_psnr}{25.51}{0.22}{3}
\resultdef{jeep_A_bases-evtides-cgrad}{mid_mask_ssim}{0.736}{0.007}{3}
\resultdef{jeep_A_bases-evtides-cgrad}{mid_psnr}{30.96}{0.11}{3}
\resultdef{jeep_A_bases-evtides-cgrad}{mid_ssim}{0.885}{0.001}{3}
\resultdef{jeep_A_bases-evtides-cgrad}{n_dynamic}{71459}{3443}{3}
\resultdef{jeep_A_bases-evtides-cgrad}{n_static}{72856}{3776}{3}
\resultdef{jeep_A_bases-evtides-cgrad}{psnr}{30.79}{0.11}{3}
\resultdef{jeep_A_bases-evtides-cgrad}{ssim}{0.884}{0.001}{3}
\resultdef{jeep_A_bases-evtides-cgrad}{train_minutes}{45}{2}{3}
\resultdef{jeep_B_bases}{iter_ms_p50}{24}{1}{3}
\resultdef{jeep_B_bases}{iter_ms_p95}{37}{1}{3}
\resultdef{jeep_B_bases}{lpips}{0.060}{0.003}{3}
\resultdef{jeep_B_bases}{mask_lpips}{0.138}{0.005}{3}
\resultdef{jeep_B_bases}{mask_psnr}{23.65}{0.07}{3}
\resultdef{jeep_B_bases}{mask_ssim}{0.690}{0.008}{3}
\resultdef{jeep_B_bases}{mid_lpips}{0.064}{0.004}{3}
\resultdef{jeep_B_bases}{mid_mask_lpips}{0.146}{0.006}{3}
\resultdef{jeep_B_bases}{mid_mask_psnr}{23.40}{0.13}{3}
\resultdef{jeep_B_bases}{mid_mask_ssim}{0.683}{0.010}{3}
\resultdef{jeep_B_bases}{mid_psnr}{29.45}{0.27}{3}
\resultdef{jeep_B_bases}{mid_ssim}{0.874}{0.003}{3}
\resultdef{jeep_B_bases}{n_dynamic}{71260}{1840}{3}
\resultdef{jeep_B_bases}{n_static}{76532}{7933}{3}
\resultdef{jeep_B_bases}{psnr}{29.89}{0.23}{3}
\resultdef{jeep_B_bases}{ssim}{0.877}{0.002}{3}
\resultdef{jeep_B_bases}{train_minutes}{12}{0}{3}
\resultdef{jeep_B_bases-evhuber}{iter_ms_p50}{96}{1}{3}
\resultdef{jeep_B_bases-evhuber}{iter_ms_p95}{142}{11}{3}
\resultdef{jeep_B_bases-evhuber}{lpips}{0.061}{0.003}{3}
\resultdef{jeep_B_bases-evhuber}{mask_lpips}{0.146}{0.011}{3}
\resultdef{jeep_B_bases-evhuber}{mask_psnr}{24.81}{0.23}{3}
\resultdef{jeep_B_bases-evhuber}{mask_ssim}{0.715}{0.009}{3}
\resultdef{jeep_B_bases-evhuber}{mid_lpips}{0.063}{0.003}{3}
\resultdef{jeep_B_bases-evhuber}{mid_mask_lpips}{0.154}{0.010}{3}
\resultdef{jeep_B_bases-evhuber}{mid_mask_psnr}{24.31}{0.16}{3}
\resultdef{jeep_B_bases-evhuber}{mid_mask_ssim}{0.701}{0.009}{3}
\resultdef{jeep_B_bases-evhuber}{mid_psnr}{30.28}{0.22}{3}
\resultdef{jeep_B_bases-evhuber}{mid_ssim}{0.877}{0.002}{3}
\resultdef{jeep_B_bases-evhuber}{n_dynamic}{74785}{2001}{3}
\resultdef{jeep_B_bases-evhuber}{n_static}{83389}{4796}{3}
\resultdef{jeep_B_bases-evhuber}{psnr}{30.61}{0.23}{3}
\resultdef{jeep_B_bases-evhuber}{ssim}{0.880}{0.002}{3}
\resultdef{jeep_B_bases-evhuber}{train_minutes}{44}{1}{3}
\resultdef{jeep_B_bases-evhuber-cgrad}{iter_ms_p50}{96}{2}{3}
\resultdef{jeep_B_bases-evhuber-cgrad}{iter_ms_p95}{134}{8}{3}
\resultdef{jeep_B_bases-evhuber-cgrad}{lpips}{0.059}{0.001}{3}
\resultdef{jeep_B_bases-evhuber-cgrad}{mask_lpips}{0.140}{0.002}{3}
\resultdef{jeep_B_bases-evhuber-cgrad}{mask_psnr}{24.98}{0.12}{3}
\resultdef{jeep_B_bases-evhuber-cgrad}{mask_ssim}{0.718}{0.005}{3}
\resultdef{jeep_B_bases-evhuber-cgrad}{mid_lpips}{0.061}{0.001}{3}
\resultdef{jeep_B_bases-evhuber-cgrad}{mid_mask_lpips}{0.147}{0.004}{3}
\resultdef{jeep_B_bases-evhuber-cgrad}{mid_mask_psnr}{24.49}{0.18}{3}
\resultdef{jeep_B_bases-evhuber-cgrad}{mid_mask_ssim}{0.705}{0.005}{3}
\resultdef{jeep_B_bases-evhuber-cgrad}{mid_psnr}{30.50}{0.10}{3}
\resultdef{jeep_B_bases-evhuber-cgrad}{mid_ssim}{0.879}{0.000}{3}
\resultdef{jeep_B_bases-evhuber-cgrad}{n_dynamic}{74605}{3347}{3}
\resultdef{jeep_B_bases-evhuber-cgrad}{n_static}{85804}{7125}{3}
\resultdef{jeep_B_bases-evhuber-cgrad}{psnr}{30.84}{0.10}{3}
\resultdef{jeep_B_bases-evhuber-cgrad}{ssim}{0.881}{0.001}{3}
\resultdef{jeep_B_bases-evhuber-cgrad}{train_minutes}{44}{1}{3}
\resultdef{jeep_B_bases-evtides}{iter_ms_p50}{101}{1}{3}
\resultdef{jeep_B_bases-evtides}{iter_ms_p95}{156}{5}{3}
\resultdef{jeep_B_bases-evtides}{lpips}{0.072}{0.003}{3}
\resultdef{jeep_B_bases-evtides}{mask_lpips}{0.174}{0.006}{3}
\resultdef{jeep_B_bases-evtides}{mask_psnr}{24.95}{0.17}{3}
\resultdef{jeep_B_bases-evtides}{mask_ssim}{0.718}{0.005}{3}
\resultdef{jeep_B_bases-evtides}{mid_lpips}{0.072}{0.003}{3}
\resultdef{jeep_B_bases-evtides}{mid_mask_lpips}{0.175}{0.006}{3}
\resultdef{jeep_B_bases-evtides}{mid_mask_psnr}{24.80}{0.19}{3}
\resultdef{jeep_B_bases-evtides}{mid_mask_ssim}{0.713}{0.006}{3}
\resultdef{jeep_B_bases-evtides}{mid_psnr}{30.18}{0.13}{3}
\resultdef{jeep_B_bases-evtides}{mid_ssim}{0.877}{0.001}{3}
\resultdef{jeep_B_bases-evtides}{n_dynamic}{66313}{12780}{3}
\resultdef{jeep_B_bases-evtides}{n_static}{82050}{6285}{3}
\resultdef{jeep_B_bases-evtides}{psnr}{30.28}{0.13}{3}
\resultdef{jeep_B_bases-evtides}{ssim}{0.877}{0.001}{3}
\resultdef{jeep_B_bases-evtides}{train_minutes}{47}{0}{3}
\resultdef{jeep_B_bases-evtides-cgrad}{iter_ms_p50}{100}{2}{3}
\resultdef{jeep_B_bases-evtides-cgrad}{iter_ms_p95}{152}{9}{3}
\resultdef{jeep_B_bases-evtides-cgrad}{lpips}{0.068}{0.003}{3}
\resultdef{jeep_B_bases-evtides-cgrad}{mask_lpips}{0.161}{0.008}{3}
\resultdef{jeep_B_bases-evtides-cgrad}{mask_psnr}{25.19}{0.35}{3}
\resultdef{jeep_B_bases-evtides-cgrad}{mask_ssim}{0.723}{0.010}{3}
\resultdef{jeep_B_bases-evtides-cgrad}{mid_lpips}{0.067}{0.002}{3}
\resultdef{jeep_B_bases-evtides-cgrad}{mid_mask_lpips}{0.161}{0.009}{3}
\resultdef{jeep_B_bases-evtides-cgrad}{mid_mask_psnr}{25.03}{0.36}{3}
\resultdef{jeep_B_bases-evtides-cgrad}{mid_mask_ssim}{0.718}{0.011}{3}
\resultdef{jeep_B_bases-evtides-cgrad}{mid_psnr}{30.58}{0.16}{3}
\resultdef{jeep_B_bases-evtides-cgrad}{mid_ssim}{0.879}{0.001}{3}
\resultdef{jeep_B_bases-evtides-cgrad}{n_dynamic}{68787}{3486}{3}
\resultdef{jeep_B_bases-evtides-cgrad}{n_static}{82213}{5319}{3}
\resultdef{jeep_B_bases-evtides-cgrad}{psnr}{30.68}{0.16}{3}
\resultdef{jeep_B_bases-evtides-cgrad}{ssim}{0.880}{0.001}{3}
\resultdef{jeep_B_bases-evtides-cgrad}{train_minutes}{47}{0}{3}
\resultdef{jeep_B_bases-evtidesnoise}{iter_ms_p50}{88}{0}{3}
\resultdef{jeep_B_bases-evtidesnoise}{iter_ms_p95}{132}{6}{3}
\resultdef{jeep_B_bases-evtidesnoise}{lpips}{0.069}{0.003}{3}
\resultdef{jeep_B_bases-evtidesnoise}{mask_lpips}{0.165}{0.007}{3}
\resultdef{jeep_B_bases-evtidesnoise}{mask_psnr}{25.13}{0.21}{3}
\resultdef{jeep_B_bases-evtidesnoise}{mask_ssim}{0.721}{0.004}{3}
\resultdef{jeep_B_bases-evtidesnoise}{mid_lpips}{0.069}{0.002}{3}
\resultdef{jeep_B_bases-evtidesnoise}{mid_mask_lpips}{0.166}{0.007}{3}
\resultdef{jeep_B_bases-evtidesnoise}{mid_mask_psnr}{24.94}{0.19}{3}
\resultdef{jeep_B_bases-evtidesnoise}{mid_mask_ssim}{0.716}{0.004}{3}
\resultdef{jeep_B_bases-evtidesnoise}{mid_psnr}{30.34}{0.06}{3}
\resultdef{jeep_B_bases-evtidesnoise}{mid_ssim}{0.878}{0.000}{3}
\resultdef{jeep_B_bases-evtidesnoise}{n_dynamic}{70007}{7516}{3}
\resultdef{jeep_B_bases-evtidesnoise}{n_static}{80649}{4080}{3}
\resultdef{jeep_B_bases-evtidesnoise}{psnr}{30.44}{0.05}{3}
\resultdef{jeep_B_bases-evtidesnoise}{ssim}{0.878}{0.000}{3}
\resultdef{jeep_B_bases-evtidesnoise}{train_minutes}{41}{1}{3}
\resultdef{jeep_B_mlp-evanchor}{iter_ms_p50}{56}{2}{3}
\resultdef{jeep_B_mlp-evanchor}{iter_ms_p95}{84}{6}{3}
\resultdef{jeep_B_mlp-evanchor}{lpips}{0.095}{0.001}{3}
\resultdef{jeep_B_mlp-evanchor}{mask_lpips}{0.235}{0.006}{3}
\resultdef{jeep_B_mlp-evanchor}{mask_psnr}{24.51}{0.15}{3}
\resultdef{jeep_B_mlp-evanchor}{mask_ssim}{0.694}{0.003}{3}
\resultdef{jeep_B_mlp-evanchor}{mid_lpips}{0.094}{0.001}{3}
\resultdef{jeep_B_mlp-evanchor}{mid_mask_lpips}{0.234}{0.006}{3}
\resultdef{jeep_B_mlp-evanchor}{mid_mask_psnr}{24.43}{0.13}{3}
\resultdef{jeep_B_mlp-evanchor}{mid_mask_ssim}{0.692}{0.003}{3}
\resultdef{jeep_B_mlp-evanchor}{mid_psnr}{29.72}{0.07}{3}
\resultdef{jeep_B_mlp-evanchor}{mid_ssim}{0.870}{0.001}{3}
\resultdef{jeep_B_mlp-evanchor}{n_dynamic}{9630}{1709}{3}
\resultdef{jeep_B_mlp-evanchor}{n_static}{123641}{7262}{3}
\resultdef{jeep_B_mlp-evanchor}{psnr}{29.71}{0.07}{3}
\resultdef{jeep_B_mlp-evanchor}{ssim}{0.870}{0.001}{3}
\resultdef{jeep_B_mlp-evanchor}{train_minutes}{27}{1}{3}
\resultdef{jeep_C_bases}{iter_ms_p50}{24}{0}{3}
\resultdef{jeep_C_bases}{iter_ms_p95}{38}{3}{3}
\resultdef{jeep_C_bases}{lpips}{0.087}{0.005}{3}
\resultdef{jeep_C_bases}{mask_lpips}{0.197}{0.010}{3}
\resultdef{jeep_C_bases}{mask_psnr}{20.21}{0.10}{3}
\resultdef{jeep_C_bases}{mask_ssim}{0.584}{0.007}{3}
\resultdef{jeep_C_bases}{mid_lpips}{0.104}{0.008}{3}
\resultdef{jeep_C_bases}{mid_mask_lpips}{0.224}{0.010}{3}
\resultdef{jeep_C_bases}{mid_mask_psnr}{19.57}{0.06}{3}
\resultdef{jeep_C_bases}{mid_mask_ssim}{0.567}{0.009}{3}
\resultdef{jeep_C_bases}{mid_psnr}{25.20}{0.19}{3}
\resultdef{jeep_C_bases}{mid_ssim}{0.834}{0.006}{3}
\resultdef{jeep_C_bases}{n_dynamic}{81655}{8086}{3}
\resultdef{jeep_C_bases}{n_static}{165646}{22959}{3}
\resultdef{jeep_C_bases}{psnr}{26.39}{0.10}{3}
\resultdef{jeep_C_bases}{ssim}{0.847}{0.003}{3}
\resultdef{jeep_C_bases}{train_minutes}{13}{0}{3}
\resultdef{jeep_C_bases-evhuber}{iter_ms_p50}{99}{1}{3}
\resultdef{jeep_C_bases-evhuber}{iter_ms_p95}{150}{2}{3}
\resultdef{jeep_C_bases-evhuber}{lpips}{0.074}{0.003}{3}
\resultdef{jeep_C_bases-evhuber}{mask_lpips}{0.171}{0.011}{3}
\resultdef{jeep_C_bases-evhuber}{mask_psnr}{23.62}{0.18}{3}
\resultdef{jeep_C_bases-evhuber}{mask_ssim}{0.666}{0.007}{3}
\resultdef{jeep_C_bases-evhuber}{mid_lpips}{0.081}{0.003}{3}
\resultdef{jeep_C_bases-evhuber}{mid_mask_lpips}{0.188}{0.012}{3}
\resultdef{jeep_C_bases-evhuber}{mid_mask_psnr}{22.98}{0.25}{3}
\resultdef{jeep_C_bases-evhuber}{mid_mask_ssim}{0.648}{0.011}{3}
\resultdef{jeep_C_bases-evhuber}{mid_psnr}{28.73}{0.13}{3}
\resultdef{jeep_C_bases-evhuber}{mid_ssim}{0.857}{0.002}{3}
\resultdef{jeep_C_bases-evhuber}{n_dynamic}{82664}{3454}{3}
\resultdef{jeep_C_bases-evhuber}{n_static}{100008}{8558}{3}
\resultdef{jeep_C_bases-evhuber}{psnr}{29.36}{0.11}{3}
\resultdef{jeep_C_bases-evhuber}{ssim}{0.863}{0.001}{3}
\resultdef{jeep_C_bases-evhuber}{train_minutes}{46}{0}{3}
\resultdef{jeep_C_bases-evhuber-cgrad}{iter_ms_p50}{93}{2}{3}
\resultdef{jeep_C_bases-evhuber-cgrad}{iter_ms_p95}{154}{9}{3}
\resultdef{jeep_C_bases-evhuber-cgrad}{lpips}{0.073}{0.003}{3}
\resultdef{jeep_C_bases-evhuber-cgrad}{mask_lpips}{0.166}{0.007}{3}
\resultdef{jeep_C_bases-evhuber-cgrad}{mask_psnr}{23.66}{0.09}{3}
\resultdef{jeep_C_bases-evhuber-cgrad}{mask_ssim}{0.669}{0.001}{3}
\resultdef{jeep_C_bases-evhuber-cgrad}{mid_lpips}{0.079}{0.003}{3}
\resultdef{jeep_C_bases-evhuber-cgrad}{mid_mask_lpips}{0.181}{0.007}{3}
\resultdef{jeep_C_bases-evhuber-cgrad}{mid_mask_psnr}{22.98}{0.31}{3}
\resultdef{jeep_C_bases-evhuber-cgrad}{mid_mask_ssim}{0.650}{0.003}{3}
\resultdef{jeep_C_bases-evhuber-cgrad}{mid_psnr}{28.84}{0.14}{3}
\resultdef{jeep_C_bases-evhuber-cgrad}{mid_ssim}{0.858}{0.001}{3}
\resultdef{jeep_C_bases-evhuber-cgrad}{n_dynamic}{78338}{5842}{3}
\resultdef{jeep_C_bases-evhuber-cgrad}{n_static}{107855}{7449}{3}
\resultdef{jeep_C_bases-evhuber-cgrad}{psnr}{29.50}{0.06}{3}
\resultdef{jeep_C_bases-evhuber-cgrad}{ssim}{0.864}{0.001}{3}
\resultdef{jeep_C_bases-evhuber-cgrad}{train_minutes}{44}{1}{3}
\resultdef{jeep_C_bases-evhuber-cgrad-bidir}{iter_ms_p50}{100}{0}{3}
\resultdef{jeep_C_bases-evhuber-cgrad-bidir}{iter_ms_p95}{155}{2}{3}
\resultdef{jeep_C_bases-evhuber-cgrad-bidir}{lpips}{0.073}{0.002}{3}
\resultdef{jeep_C_bases-evhuber-cgrad-bidir}{mask_lpips}{0.165}{0.006}{3}
\resultdef{jeep_C_bases-evhuber-cgrad-bidir}{mask_psnr}{23.64}{0.11}{3}
\resultdef{jeep_C_bases-evhuber-cgrad-bidir}{mask_ssim}{0.668}{0.003}{3}
\resultdef{jeep_C_bases-evhuber-cgrad-bidir}{mid_lpips}{0.080}{0.003}{3}
\resultdef{jeep_C_bases-evhuber-cgrad-bidir}{mid_mask_lpips}{0.181}{0.006}{3}
\resultdef{jeep_C_bases-evhuber-cgrad-bidir}{mid_mask_psnr}{22.96}{0.20}{3}
\resultdef{jeep_C_bases-evhuber-cgrad-bidir}{mid_mask_ssim}{0.650}{0.003}{3}
\resultdef{jeep_C_bases-evhuber-cgrad-bidir}{mid_psnr}{28.84}{0.13}{3}
\resultdef{jeep_C_bases-evhuber-cgrad-bidir}{mid_ssim}{0.857}{0.001}{3}
\resultdef{jeep_C_bases-evhuber-cgrad-bidir}{n_dynamic}{80026}{5562}{3}
\resultdef{jeep_C_bases-evhuber-cgrad-bidir}{n_static}{110804}{9084}{3}
\resultdef{jeep_C_bases-evhuber-cgrad-bidir}{psnr}{29.50}{0.05}{3}
\resultdef{jeep_C_bases-evhuber-cgrad-bidir}{ssim}{0.863}{0.001}{3}
\resultdef{jeep_C_bases-evhuber-cgrad-bidir}{train_minutes}{47}{0}{3}
\resultdef{jeep_C_bases-evhuber-cgrad-bidir-drop10}{iter_ms_p50}{97}{0}{3}
\resultdef{jeep_C_bases-evhuber-cgrad-bidir-drop10}{iter_ms_p95}{146}{6}{3}
\resultdef{jeep_C_bases-evhuber-cgrad-bidir-drop10}{lpips}{0.077}{0.001}{3}
\resultdef{jeep_C_bases-evhuber-cgrad-bidir-drop10}{mask_lpips}{0.183}{0.005}{3}
\resultdef{jeep_C_bases-evhuber-cgrad-bidir-drop10}{mask_psnr}{23.08}{0.00}{3}
\resultdef{jeep_C_bases-evhuber-cgrad-bidir-drop10}{mask_ssim}{0.650}{0.001}{3}
\resultdef{jeep_C_bases-evhuber-cgrad-bidir-drop10}{mid_lpips}{0.084}{0.001}{3}
\resultdef{jeep_C_bases-evhuber-cgrad-bidir-drop10}{mid_mask_lpips}{0.201}{0.003}{3}
\resultdef{jeep_C_bases-evhuber-cgrad-bidir-drop10}{mid_mask_psnr}{22.32}{0.06}{3}
\resultdef{jeep_C_bases-evhuber-cgrad-bidir-drop10}{mid_mask_ssim}{0.630}{0.003}{3}
\resultdef{jeep_C_bases-evhuber-cgrad-bidir-drop10}{mid_psnr}{28.30}{0.16}{3}
\resultdef{jeep_C_bases-evhuber-cgrad-bidir-drop10}{mid_ssim}{0.854}{0.001}{3}
\resultdef{jeep_C_bases-evhuber-cgrad-bidir-drop10}{n_dynamic}{79270}{8586}{3}
\resultdef{jeep_C_bases-evhuber-cgrad-bidir-drop10}{n_static}{111079}{7277}{3}
\resultdef{jeep_C_bases-evhuber-cgrad-bidir-drop10}{psnr}{29.01}{0.07}{3}
\resultdef{jeep_C_bases-evhuber-cgrad-bidir-drop10}{ssim}{0.860}{0.000}{3}
\resultdef{jeep_C_bases-evhuber-cgrad-bidir-drop10}{train_minutes}{45}{1}{3}
\resultdef{jeep_C_bases-evhuber-cgrad-drop10}{iter_ms_p50}{96}{1}{3}
\resultdef{jeep_C_bases-evhuber-cgrad-drop10}{iter_ms_p95}{143}{3}{3}
\resultdef{jeep_C_bases-evhuber-cgrad-drop10}{lpips}{0.076}{0.002}{3}
\resultdef{jeep_C_bases-evhuber-cgrad-drop10}{mask_lpips}{0.182}{0.004}{3}
\resultdef{jeep_C_bases-evhuber-cgrad-drop10}{mask_psnr}{23.13}{0.16}{3}
\resultdef{jeep_C_bases-evhuber-cgrad-drop10}{mask_ssim}{0.653}{0.003}{3}
\resultdef{jeep_C_bases-evhuber-cgrad-drop10}{mid_lpips}{0.082}{0.003}{3}
\resultdef{jeep_C_bases-evhuber-cgrad-drop10}{mid_mask_lpips}{0.200}{0.003}{3}
\resultdef{jeep_C_bases-evhuber-cgrad-drop10}{mid_mask_psnr}{22.39}{0.20}{3}
\resultdef{jeep_C_bases-evhuber-cgrad-drop10}{mid_mask_ssim}{0.631}{0.003}{3}
\resultdef{jeep_C_bases-evhuber-cgrad-drop10}{mid_psnr}{28.51}{0.10}{3}
\resultdef{jeep_C_bases-evhuber-cgrad-drop10}{mid_ssim}{0.856}{0.001}{3}
\resultdef{jeep_C_bases-evhuber-cgrad-drop10}{n_dynamic}{75516}{3421}{3}
\resultdef{jeep_C_bases-evhuber-cgrad-drop10}{n_static}{108336}{3742}{3}
\resultdef{jeep_C_bases-evhuber-cgrad-drop10}{psnr}{29.20}{0.09}{3}
\resultdef{jeep_C_bases-evhuber-cgrad-drop10}{ssim}{0.862}{0.001}{3}
\resultdef{jeep_C_bases-evhuber-cgrad-drop10}{train_minutes}{45}{0}{3}
\resultdef{jeep_C_bases-evhuber-drop10}{iter_ms_p50}{86}{0}{2}
\resultdef{jeep_C_bases-evhuber-drop10}{iter_ms_p95}{125}{3}{2}
\resultdef{jeep_C_bases-evhuber-drop10}{lpips}{0.080}{0.001}{2}
\resultdef{jeep_C_bases-evhuber-drop10}{mask_lpips}{0.190}{0.000}{2}
\resultdef{jeep_C_bases-evhuber-drop10}{mask_psnr}{22.99}{0.01}{2}
\resultdef{jeep_C_bases-evhuber-drop10}{mask_ssim}{0.651}{0.000}{2}
\resultdef{jeep_C_bases-evhuber-drop10}{mid_lpips}{0.086}{0.001}{2}
\resultdef{jeep_C_bases-evhuber-drop10}{mid_mask_lpips}{0.208}{0.004}{2}
\resultdef{jeep_C_bases-evhuber-drop10}{mid_mask_psnr}{22.28}{0.11}{2}
\resultdef{jeep_C_bases-evhuber-drop10}{mid_mask_ssim}{0.631}{0.003}{2}
\resultdef{jeep_C_bases-evhuber-drop10}{mid_psnr}{28.22}{0.14}{2}
\resultdef{jeep_C_bases-evhuber-drop10}{mid_ssim}{0.855}{0.001}{2}
\resultdef{jeep_C_bases-evhuber-drop10}{n_dynamic}{76821}{895}{2}
\resultdef{jeep_C_bases-evhuber-drop10}{n_static}{101976}{8743}{2}
\resultdef{jeep_C_bases-evhuber-drop10}{psnr}{28.84}{0.07}{2}
\resultdef{jeep_C_bases-evhuber-drop10}{ssim}{0.861}{0.001}{2}
\resultdef{jeep_C_bases-evhuber-drop10}{train_minutes}{40}{0}{2}
\resultdef{jeep_C_bases-evtides}{iter_ms_p50}{103}{2}{3}
\resultdef{jeep_C_bases-evtides}{iter_ms_p95}{159}{15}{3}
\resultdef{jeep_C_bases-evtides}{lpips}{0.079}{0.001}{3}
\resultdef{jeep_C_bases-evtides}{mask_lpips}{0.182}{0.002}{3}
\resultdef{jeep_C_bases-evtides}{mask_psnr}{23.75}{0.08}{3}
\resultdef{jeep_C_bases-evtides}{mask_ssim}{0.679}{0.001}{3}
\resultdef{jeep_C_bases-evtides}{mid_lpips}{0.082}{0.001}{3}
\resultdef{jeep_C_bases-evtides}{mid_mask_lpips}{0.191}{0.006}{3}
\resultdef{jeep_C_bases-evtides}{mid_mask_psnr}{23.31}{0.14}{3}
\resultdef{jeep_C_bases-evtides}{mid_mask_ssim}{0.665}{0.003}{3}
\resultdef{jeep_C_bases-evtides}{mid_psnr}{28.90}{0.11}{3}
\resultdef{jeep_C_bases-evtides}{mid_ssim}{0.860}{0.001}{3}
\resultdef{jeep_C_bases-evtides}{n_dynamic}{77652}{2582}{3}
\resultdef{jeep_C_bases-evtides}{n_static}{87058}{2428}{3}
\resultdef{jeep_C_bases-evtides}{psnr}{29.30}{0.07}{3}
\resultdef{jeep_C_bases-evtides}{ssim}{0.864}{0.000}{3}
\resultdef{jeep_C_bases-evtides}{train_minutes}{48}{1}{3}
\resultdef{jeep_C_bases-evtides-cgrad}{iter_ms_p50}{99}{1}{3}
\resultdef{jeep_C_bases-evtides-cgrad}{iter_ms_p95}{152}{6}{3}
\resultdef{jeep_C_bases-evtides-cgrad}{lpips}{0.077}{0.002}{3}
\resultdef{jeep_C_bases-evtides-cgrad}{mask_lpips}{0.180}{0.008}{3}
\resultdef{jeep_C_bases-evtides-cgrad}{mask_psnr}{23.87}{0.09}{3}
\resultdef{jeep_C_bases-evtides-cgrad}{mask_ssim}{0.680}{0.001}{3}
\resultdef{jeep_C_bases-evtides-cgrad}{mid_lpips}{0.080}{0.001}{3}
\resultdef{jeep_C_bases-evtides-cgrad}{mid_mask_lpips}{0.188}{0.008}{3}
\resultdef{jeep_C_bases-evtides-cgrad}{mid_mask_psnr}{23.42}{0.12}{3}
\resultdef{jeep_C_bases-evtides-cgrad}{mid_mask_ssim}{0.667}{0.002}{3}
\resultdef{jeep_C_bases-evtides-cgrad}{mid_psnr}{29.10}{0.09}{3}
\resultdef{jeep_C_bases-evtides-cgrad}{mid_ssim}{0.861}{0.001}{3}
\resultdef{jeep_C_bases-evtides-cgrad}{n_dynamic}{76548}{2117}{3}
\resultdef{jeep_C_bases-evtides-cgrad}{n_static}{89629}{5933}{3}
\resultdef{jeep_C_bases-evtides-cgrad}{psnr}{29.56}{0.07}{3}
\resultdef{jeep_C_bases-evtides-cgrad}{ssim}{0.866}{0.000}{3}
\resultdef{jeep_C_bases-evtides-cgrad}{train_minutes}{46}{1}{3}
\resultdef{jeep_C_bases-evtides-cgrad-bidir}{iter_ms_p50}{107}{4}{3}
\resultdef{jeep_C_bases-evtides-cgrad-bidir}{iter_ms_p95}{167}{4}{3}
\resultdef{jeep_C_bases-evtides-cgrad-bidir}{lpips}{0.079}{0.002}{3}
\resultdef{jeep_C_bases-evtides-cgrad-bidir}{mask_lpips}{0.187}{0.003}{3}
\resultdef{jeep_C_bases-evtides-cgrad-bidir}{mask_psnr}{23.80}{0.13}{3}
\resultdef{jeep_C_bases-evtides-cgrad-bidir}{mask_ssim}{0.677}{0.004}{3}
\resultdef{jeep_C_bases-evtides-cgrad-bidir}{mid_lpips}{0.082}{0.001}{3}
\resultdef{jeep_C_bases-evtides-cgrad-bidir}{mid_mask_lpips}{0.196}{0.002}{3}
\resultdef{jeep_C_bases-evtides-cgrad-bidir}{mid_mask_psnr}{23.35}{0.07}{3}
\resultdef{jeep_C_bases-evtides-cgrad-bidir}{mid_mask_ssim}{0.663}{0.002}{3}
\resultdef{jeep_C_bases-evtides-cgrad-bidir}{mid_psnr}{29.05}{0.11}{3}
\resultdef{jeep_C_bases-evtides-cgrad-bidir}{mid_ssim}{0.860}{0.001}{3}
\resultdef{jeep_C_bases-evtides-cgrad-bidir}{n_dynamic}{76241}{3109}{3}
\resultdef{jeep_C_bases-evtides-cgrad-bidir}{n_static}{90419}{4583}{3}
\resultdef{jeep_C_bases-evtides-cgrad-bidir}{psnr}{29.50}{0.11}{3}
\resultdef{jeep_C_bases-evtides-cgrad-bidir}{ssim}{0.865}{0.001}{3}
\resultdef{jeep_C_bases-evtides-cgrad-bidir}{train_minutes}{50}{1}{3}
\resultdef{jeep_C_bases-evtides-cgrad-bidir-drop10}{iter_ms_p50}{103}{2}{3}
\resultdef{jeep_C_bases-evtides-cgrad-bidir-drop10}{iter_ms_p95}{164}{4}{3}
\resultdef{jeep_C_bases-evtides-cgrad-bidir-drop10}{lpips}{0.079}{0.001}{3}
\resultdef{jeep_C_bases-evtides-cgrad-bidir-drop10}{mask_lpips}{0.196}{0.001}{3}
\resultdef{jeep_C_bases-evtides-cgrad-bidir-drop10}{mask_psnr}{23.58}{0.16}{3}
\resultdef{jeep_C_bases-evtides-cgrad-bidir-drop10}{mask_ssim}{0.672}{0.002}{3}
\resultdef{jeep_C_bases-evtides-cgrad-bidir-drop10}{mid_lpips}{0.083}{0.001}{3}
\resultdef{jeep_C_bases-evtides-cgrad-bidir-drop10}{mid_mask_lpips}{0.206}{0.004}{3}
\resultdef{jeep_C_bases-evtides-cgrad-bidir-drop10}{mid_mask_psnr}{22.96}{0.19}{3}
\resultdef{jeep_C_bases-evtides-cgrad-bidir-drop10}{mid_mask_ssim}{0.654}{0.002}{3}
\resultdef{jeep_C_bases-evtides-cgrad-bidir-drop10}{mid_psnr}{28.82}{0.09}{3}
\resultdef{jeep_C_bases-evtides-cgrad-bidir-drop10}{mid_ssim}{0.860}{0.000}{3}
\resultdef{jeep_C_bases-evtides-cgrad-bidir-drop10}{n_dynamic}{77145}{5681}{3}
\resultdef{jeep_C_bases-evtides-cgrad-bidir-drop10}{n_static}{86694}{2389}{3}
\resultdef{jeep_C_bases-evtides-cgrad-bidir-drop10}{psnr}{29.35}{0.08}{3}
\resultdef{jeep_C_bases-evtides-cgrad-bidir-drop10}{ssim}{0.865}{0.000}{3}
\resultdef{jeep_C_bases-evtides-cgrad-bidir-drop10}{train_minutes}{49}{0}{3}
\resultdef{jeep_C_bases-evtides-cgrad-drop10}{iter_ms_p50}{101}{3}{3}
\resultdef{jeep_C_bases-evtides-cgrad-drop10}{iter_ms_p95}{160}{11}{3}
\resultdef{jeep_C_bases-evtides-cgrad-drop10}{lpips}{0.081}{0.000}{3}
\resultdef{jeep_C_bases-evtides-cgrad-drop10}{mask_lpips}{0.205}{0.003}{3}
\resultdef{jeep_C_bases-evtides-cgrad-drop10}{mask_psnr}{23.52}{0.09}{3}
\resultdef{jeep_C_bases-evtides-cgrad-drop10}{mask_ssim}{0.670}{0.002}{3}
\resultdef{jeep_C_bases-evtides-cgrad-drop10}{mid_lpips}{0.085}{0.001}{3}
\resultdef{jeep_C_bases-evtides-cgrad-drop10}{mid_mask_lpips}{0.214}{0.004}{3}
\resultdef{jeep_C_bases-evtides-cgrad-drop10}{mid_mask_psnr}{22.96}{0.13}{3}
\resultdef{jeep_C_bases-evtides-cgrad-drop10}{mid_mask_ssim}{0.654}{0.003}{3}
\resultdef{jeep_C_bases-evtides-cgrad-drop10}{mid_psnr}{28.83}{0.02}{3}
\resultdef{jeep_C_bases-evtides-cgrad-drop10}{mid_ssim}{0.860}{0.001}{3}
\resultdef{jeep_C_bases-evtides-cgrad-drop10}{n_dynamic}{71333}{5735}{3}
\resultdef{jeep_C_bases-evtides-cgrad-drop10}{n_static}{91407}{2937}{3}
\resultdef{jeep_C_bases-evtides-cgrad-drop10}{psnr}{29.31}{0.01}{3}
\resultdef{jeep_C_bases-evtides-cgrad-drop10}{ssim}{0.864}{0.000}{3}
\resultdef{jeep_C_bases-evtides-cgrad-drop10}{train_minutes}{48}{2}{3}
\resultdef{jeep_C_bases-evtides-drop10}{iter_ms_p50}{93}{4}{3}
\resultdef{jeep_C_bases-evtides-drop10}{iter_ms_p95}{148}{8}{3}
\resultdef{jeep_C_bases-evtides-drop10}{lpips}{0.086}{0.002}{3}
\resultdef{jeep_C_bases-evtides-drop10}{mask_lpips}{0.211}{0.002}{3}
\resultdef{jeep_C_bases-evtides-drop10}{mask_psnr}{23.38}{0.13}{3}
\resultdef{jeep_C_bases-evtides-drop10}{mask_ssim}{0.670}{0.002}{3}
\resultdef{jeep_C_bases-evtides-drop10}{mid_lpips}{0.090}{0.001}{3}
\resultdef{jeep_C_bases-evtides-drop10}{mid_mask_lpips}{0.221}{0.004}{3}
\resultdef{jeep_C_bases-evtides-drop10}{mid_mask_psnr}{22.85}{0.16}{3}
\resultdef{jeep_C_bases-evtides-drop10}{mid_mask_ssim}{0.655}{0.003}{3}
\resultdef{jeep_C_bases-evtides-drop10}{mid_psnr}{28.41}{0.10}{3}
\resultdef{jeep_C_bases-evtides-drop10}{mid_ssim}{0.858}{0.002}{3}
\resultdef{jeep_C_bases-evtides-drop10}{n_dynamic}{68687}{6891}{3}
\resultdef{jeep_C_bases-evtides-drop10}{n_static}{89215}{3032}{3}
\resultdef{jeep_C_bases-evtides-drop10}{psnr}{28.88}{0.06}{3}
\resultdef{jeep_C_bases-evtides-drop10}{ssim}{0.863}{0.001}{3}
\resultdef{jeep_C_bases-evtides-drop10}{train_minutes}{44}{2}{3}
\resultdef{litmotion/bird_C_lit_E3smoke}{iter_ms_p50}{59}{}{1}
\resultdef{litmotion/bird_C_lit_E3smoke}{iter_ms_p95}{861}{}{1}
\resultdef{litmotion/bird_C_lit_E3smoke}{lpips}{0.097}{}{1}
\resultdef{litmotion/bird_C_lit_E3smoke}{mask_lpips}{0.238}{}{1}
\resultdef{litmotion/bird_C_lit_E3smoke}{mask_psnr}{24.04}{}{1}
\resultdef{litmotion/bird_C_lit_E3smoke}{mask_ssim}{0.746}{}{1}
\resultdef{litmotion/bird_C_lit_E3smoke}{mid_lpips}{0.104}{}{1}
\resultdef{litmotion/bird_C_lit_E3smoke}{mid_mask_lpips}{0.262}{}{1}
\resultdef{litmotion/bird_C_lit_E3smoke}{mid_mask_psnr}{22.84}{}{1}
\resultdef{litmotion/bird_C_lit_E3smoke}{mid_mask_ssim}{0.731}{}{1}
\resultdef{litmotion/bird_C_lit_E3smoke}{mid_psnr}{29.84}{}{1}
\resultdef{litmotion/bird_C_lit_E3smoke}{mid_ssim}{0.892}{}{1}
\resultdef{litmotion/bird_C_lit_E3smoke}{n_dynamic}{34707}{}{1}
\resultdef{litmotion/bird_C_lit_E3smoke}{n_static}{50518}{}{1}
\resultdef{litmotion/bird_C_lit_E3smoke}{psnr}{30.74}{}{1}
\resultdef{litmotion/bird_C_lit_E3smoke}{sensor_c_neg}{0.149}{}{1}
\resultdef{litmotion/bird_C_lit_E3smoke}{sensor_c_pos}{0.149}{}{1}
\resultdef{litmotion/bird_C_lit_E3smoke}{sensor_warp_max_dev}{0.000}{}{1}
\resultdef{litmotion/bird_C_lit_E3smoke}{ssim}{0.894}{}{1}
\resultdef{litmotion/bird_C_lit_E3smoke}{train_minutes}{19}{}{1}
\resultdef{loo/bird_C-looBASES}{lpips}{\ensuremath{+}0.002}{0.001}{3}
\resultdef{loo/bird_C-looBASES}{mask_psnr}{\ensuremath{-}0.18}{0.22}{3}
\resultdef{loo/bird_C-looBASES}{mid_mask_psnr}{\ensuremath{-}0.14}{0.16}{3}
\resultdef{loo/bird_C-looBASES}{mid_psnr}{\ensuremath{-}0.07}{0.06}{3}
\resultdef{loo/bird_C-looBASES}{psnr}{\ensuremath{-}0.11}{0.07}{3}
\resultdef{loo/bird_C-looCGRAD}{lpips}{\ensuremath{+}0.004}{0.000}{3}
\resultdef{loo/bird_C-looCGRAD}{mask_psnr}{\ensuremath{-}0.40}{0.16}{3}
\resultdef{loo/bird_C-looCGRAD}{mid_mask_psnr}{\ensuremath{-}0.50}{0.18}{3}
\resultdef{loo/bird_C-looCGRAD}{mid_psnr}{\ensuremath{-}0.55}{0.05}{3}
\resultdef{loo/bird_C-looCGRAD}{psnr}{\ensuremath{-}0.53}{0.03}{3}
\resultdef{loo/bird_C-looCMAX}{lpips}{0.000}{0.001}{3}
\resultdef{loo/bird_C-looCMAX}{mask_psnr}{\ensuremath{-}0.05}{0.14}{3}
\resultdef{loo/bird_C-looCMAX}{mid_mask_psnr}{\ensuremath{-}0.10}{0.11}{3}
\resultdef{loo/bird_C-looCMAX}{mid_psnr}{\ensuremath{-}0.07}{0.04}{3}
\resultdef{loo/bird_C-looCMAX}{psnr}{\ensuremath{-}0.04}{0.06}{3}
\resultdef{loo/bird_C-looTL}{lpips}{\ensuremath{+}0.005}{0.002}{3}
\resultdef{loo/bird_C-looTL}{mask_psnr}{\ensuremath{-}0.58}{0.24}{3}
\resultdef{loo/bird_C-looTL}{mid_mask_psnr}{\ensuremath{-}0.54}{0.18}{3}
\resultdef{loo/bird_C-looTL}{mid_psnr}{\ensuremath{-}0.28}{0.08}{3}
\resultdef{loo/bird_C-looTL}{psnr}{\ensuremath{-}0.33}{0.10}{3}
\resultdef{loo/excavator_C-looBASES}{lpips}{0.000}{0.003}{3}
\resultdef{loo/excavator_C-looBASES}{mask_psnr}{\ensuremath{-}0.12}{0.05}{3}
\resultdef{loo/excavator_C-looBASES}{mid_mask_psnr}{\ensuremath{-}0.20}{0.13}{3}
\resultdef{loo/excavator_C-looBASES}{mid_psnr}{\ensuremath{-}0.10}{0.11}{3}
\resultdef{loo/excavator_C-looBASES}{psnr}{\ensuremath{-}0.05}{0.06}{3}
\resultdef{loo/excavator_C-looCGRAD}{lpips}{\ensuremath{+}0.005}{0.004}{3}
\resultdef{loo/excavator_C-looCGRAD}{mask_psnr}{\ensuremath{-}0.33}{0.18}{3}
\resultdef{loo/excavator_C-looCGRAD}{mid_mask_psnr}{\ensuremath{-}0.27}{0.18}{3}
\resultdef{loo/excavator_C-looCGRAD}{mid_psnr}{\ensuremath{-}0.33}{0.17}{3}
\resultdef{loo/excavator_C-looCGRAD}{psnr}{\ensuremath{-}0.39}{0.17}{3}
\resultdef{loo/excavator_C-looCMAX}{lpips}{\ensuremath{-}0.001}{0.003}{3}
\resultdef{loo/excavator_C-looCMAX}{mask_psnr}{\ensuremath{-}0.08}{0.17}{3}
\resultdef{loo/excavator_C-looCMAX}{mid_mask_psnr}{\ensuremath{+}0.01}{0.14}{3}
\resultdef{loo/excavator_C-looCMAX}{mid_psnr}{\ensuremath{+}0.06}{0.16}{3}
\resultdef{loo/excavator_C-looCMAX}{psnr}{\ensuremath{-}0.02}{0.15}{3}
\resultdef{loo/excavator_C-looTL}{lpips}{\ensuremath{+}0.003}{0.004}{3}
\resultdef{loo/excavator_C-looTL}{mask_psnr}{\ensuremath{-}0.36}{0.09}{3}
\resultdef{loo/excavator_C-looTL}{mid_mask_psnr}{\ensuremath{-}0.54}{0.04}{3}
\resultdef{loo/excavator_C-looTL}{mid_psnr}{\ensuremath{-}0.45}{0.11}{3}
\resultdef{loo/excavator_C-looTL}{psnr}{\ensuremath{-}0.30}{0.12}{3}
\resultdef{loo/jeep_posefix_C-looBASES}{lpips}{0.000}{0.000}{3}
\resultdef{loo/jeep_posefix_C-looBASES}{mask_psnr}{\ensuremath{-}0.01}{0.05}{3}
\resultdef{loo/jeep_posefix_C-looBASES}{mid_mask_psnr}{\ensuremath{+}0.03}{0.09}{3}
\resultdef{loo/jeep_posefix_C-looBASES}{mid_psnr}{\ensuremath{-}0.10}{0.06}{3}
\resultdef{loo/jeep_posefix_C-looBASES}{psnr}{\ensuremath{-}0.10}{0.03}{3}
\resultdef{loo/jeep_posefix_C-looCGRAD}{lpips}{\ensuremath{+}0.004}{0.000}{3}
\resultdef{loo/jeep_posefix_C-looCGRAD}{mask_psnr}{\ensuremath{-}0.45}{0.10}{3}
\resultdef{loo/jeep_posefix_C-looCGRAD}{mid_mask_psnr}{\ensuremath{-}0.49}{0.12}{3}
\resultdef{loo/jeep_posefix_C-looCGRAD}{mid_psnr}{\ensuremath{-}0.69}{0.04}{3}
\resultdef{loo/jeep_posefix_C-looCGRAD}{psnr}{\ensuremath{-}0.67}{0.03}{3}
\resultdef{loo/jeep_posefix_C-looCMAX}{lpips}{0.000}{0.000}{3}
\resultdef{loo/jeep_posefix_C-looCMAX}{mask_psnr}{\ensuremath{-}0.05}{0.07}{3}
\resultdef{loo/jeep_posefix_C-looCMAX}{mid_mask_psnr}{\ensuremath{-}0.07}{0.12}{3}
\resultdef{loo/jeep_posefix_C-looCMAX}{mid_psnr}{\ensuremath{-}0.25}{0.10}{3}
\resultdef{loo/jeep_posefix_C-looCMAX}{psnr}{\ensuremath{-}0.17}{0.07}{3}
\resultdef{loo/jeep_posefix_C-looTL}{lpips}{\ensuremath{+}0.004}{0.002}{3}
\resultdef{loo/jeep_posefix_C-looTL}{mask_psnr}{\ensuremath{-}0.35}{0.06}{3}
\resultdef{loo/jeep_posefix_C-looTL}{mid_mask_psnr}{\ensuremath{-}0.36}{0.11}{3}
\resultdef{loo/jeep_posefix_C-looTL}{mid_psnr}{\ensuremath{-}0.33}{0.25}{3}
\resultdef{loo/jeep_posefix_C-looTL}{psnr}{\ensuremath{-}0.28}{0.17}{3}
\resultdef{loo/sunflower_C-looBASES}{lpips}{0.000}{0.002}{3}
\resultdef{loo/sunflower_C-looBASES}{mask_psnr}{\ensuremath{-}0.05}{0.45}{3}
\resultdef{loo/sunflower_C-looBASES}{mid_mask_psnr}{\ensuremath{-}0.16}{0.22}{3}
\resultdef{loo/sunflower_C-looBASES}{mid_psnr}{\ensuremath{-}0.06}{0.12}{3}
\resultdef{loo/sunflower_C-looBASES}{psnr}{\ensuremath{-}0.04}{0.22}{3}
\resultdef{loo/sunflower_C-looCGRAD}{lpips}{\ensuremath{+}0.003}{0.002}{3}
\resultdef{loo/sunflower_C-looCGRAD}{mask_psnr}{\ensuremath{-}0.10}{0.24}{3}
\resultdef{loo/sunflower_C-looCGRAD}{mid_mask_psnr}{\ensuremath{-}0.15}{0.17}{3}
\resultdef{loo/sunflower_C-looCGRAD}{mid_psnr}{\ensuremath{-}0.47}{0.08}{3}
\resultdef{loo/sunflower_C-looCGRAD}{psnr}{\ensuremath{-}0.49}{0.04}{3}
\resultdef{loo/sunflower_C-looCMAX}{lpips}{\ensuremath{+}0.001}{0.003}{3}
\resultdef{loo/sunflower_C-looCMAX}{mask_psnr}{\ensuremath{-}0.38}{0.33}{3}
\resultdef{loo/sunflower_C-looCMAX}{mid_mask_psnr}{\ensuremath{-}0.49}{0.46}{3}
\resultdef{loo/sunflower_C-looCMAX}{mid_psnr}{\ensuremath{-}0.31}{0.24}{3}
\resultdef{loo/sunflower_C-looCMAX}{psnr}{\ensuremath{-}0.23}{0.19}{3}
\resultdef{loo/sunflower_C-looTL}{lpips}{\ensuremath{+}0.001}{0.003}{3}
\resultdef{loo/sunflower_C-looTL}{mask_psnr}{\ensuremath{-}0.09}{0.44}{3}
\resultdef{loo/sunflower_C-looTL}{mid_mask_psnr}{\ensuremath{-}0.24}{0.37}{3}
\resultdef{loo/sunflower_C-looTL}{mid_psnr}{\ensuremath{-}0.06}{0.19}{3}
\resultdef{loo/sunflower_C-looTL}{psnr}{\ensuremath{-}0.04}{0.22}{3}
\resultdef{metrics/synarm_C_bases}{iter_ms_p50}{20}{0}{3}
\resultdef{metrics/synarm_C_bases}{iter_ms_p95}{21}{0}{3}
\resultdef{metrics/synarm_C_bases}{lpips}{0.031}{0.001}{3}
\resultdef{metrics/synarm_C_bases}{mask_lpips}{0.084}{0.002}{3}
\resultdef{metrics/synarm_C_bases}{mask_psnr}{18.11}{0.03}{3}
\resultdef{metrics/synarm_C_bases}{mask_ssim}{0.676}{0.001}{3}
\resultdef{metrics/synarm_C_bases}{mid_lpips}{0.036}{0.001}{3}
\resultdef{metrics/synarm_C_bases}{mid_mask_lpips}{0.099}{0.002}{3}
\resultdef{metrics/synarm_C_bases}{mid_mask_psnr}{17.56}{0.02}{3}
\resultdef{metrics/synarm_C_bases}{mid_mask_ssim}{0.628}{0.001}{3}
\resultdef{metrics/synarm_C_bases}{mid_psnr}{25.84}{0.02}{3}
\resultdef{metrics/synarm_C_bases}{mid_ssim}{0.942}{0.000}{3}
\resultdef{metrics/synarm_C_bases}{n_dynamic}{40606}{455}{3}
\resultdef{metrics/synarm_C_bases}{n_static}{514233}{2519}{3}
\resultdef{metrics/synarm_C_bases}{psnr}{26.39}{0.03}{3}
\resultdef{metrics/synarm_C_bases}{ssim}{0.949}{0.000}{3}
\resultdef{metrics/synarm_C_bases}{train_minutes}{9}{0}{3}
\resultdef{metrics/synarm_C_bases-evL1}{iter_ms_p50}{100}{3}{3}
\resultdef{metrics/synarm_C_bases-evL1}{iter_ms_p95}{139}{35}{3}
\resultdef{metrics/synarm_C_bases-evL1}{lpips}{0.048}{0.000}{3}
\resultdef{metrics/synarm_C_bases-evL1}{mask_lpips}{0.107}{0.001}{3}
\resultdef{metrics/synarm_C_bases-evL1}{mask_psnr}{20.36}{0.03}{3}
\resultdef{metrics/synarm_C_bases-evL1}{mask_ssim}{0.750}{0.002}{3}
\resultdef{metrics/synarm_C_bases-evL1}{mid_lpips}{0.053}{0.000}{3}
\resultdef{metrics/synarm_C_bases-evL1}{mid_mask_lpips}{0.118}{0.001}{3}
\resultdef{metrics/synarm_C_bases-evL1}{mid_mask_psnr}{19.75}{0.01}{3}
\resultdef{metrics/synarm_C_bases-evL1}{mid_mask_ssim}{0.710}{0.004}{3}
\resultdef{metrics/synarm_C_bases-evL1}{mid_psnr}{27.41}{0.01}{3}
\resultdef{metrics/synarm_C_bases-evL1}{mid_ssim}{0.937}{0.001}{3}
\resultdef{metrics/synarm_C_bases-evL1}{n_dynamic}{40139}{571}{3}
\resultdef{metrics/synarm_C_bases-evL1}{n_static}{494828}{626}{3}
\resultdef{metrics/synarm_C_bases-evL1}{psnr}{27.99}{0.03}{3}
\resultdef{metrics/synarm_C_bases-evL1}{ssim}{0.946}{0.000}{3}
\resultdef{metrics/synarm_C_bases-evL1}{train_minutes}{45}{3}{3}
\resultdef{metrics/synarm_C_bases-evL1-cgrad}{iter_ms_p50}{91}{4}{3}
\resultdef{metrics/synarm_C_bases-evL1-cgrad}{iter_ms_p95}{105}{5}{3}
\resultdef{metrics/synarm_C_bases-evL1-cgrad}{lpips}{0.048}{0.000}{3}
\resultdef{metrics/synarm_C_bases-evL1-cgrad}{mask_lpips}{0.110}{0.002}{3}
\resultdef{metrics/synarm_C_bases-evL1-cgrad}{mask_psnr}{20.16}{0.07}{3}
\resultdef{metrics/synarm_C_bases-evL1-cgrad}{mask_ssim}{0.742}{0.003}{3}
\resultdef{metrics/synarm_C_bases-evL1-cgrad}{mid_lpips}{0.053}{0.001}{3}
\resultdef{metrics/synarm_C_bases-evL1-cgrad}{mid_mask_lpips}{0.122}{0.001}{3}
\resultdef{metrics/synarm_C_bases-evL1-cgrad}{mid_mask_psnr}{19.59}{0.05}{3}
\resultdef{metrics/synarm_C_bases-evL1-cgrad}{mid_mask_ssim}{0.702}{0.004}{3}
\resultdef{metrics/synarm_C_bases-evL1-cgrad}{mid_psnr}{27.44}{0.06}{3}
\resultdef{metrics/synarm_C_bases-evL1-cgrad}{mid_ssim}{0.939}{0.001}{3}
\resultdef{metrics/synarm_C_bases-evL1-cgrad}{n_dynamic}{34363}{278}{3}
\resultdef{metrics/synarm_C_bases-evL1-cgrad}{n_static}{375219}{7979}{3}
\resultdef{metrics/synarm_C_bases-evL1-cgrad}{psnr}{28.01}{0.03}{3}
\resultdef{metrics/synarm_C_bases-evL1-cgrad}{ssim}{0.948}{0.000}{3}
\resultdef{metrics/synarm_C_bases-evL1-cgrad}{train_minutes}{38}{4}{3}
\resultdef{metrics/synarm_C_bases-evhuber}{iter_ms_p50}{112}{33}{3}
\resultdef{metrics/synarm_C_bases-evhuber}{iter_ms_p95}{152}{75}{3}
\resultdef{metrics/synarm_C_bases-evhuber}{lpips}{0.041}{0.002}{3}
\resultdef{metrics/synarm_C_bases-evhuber}{mask_lpips}{0.097}{0.004}{3}
\resultdef{metrics/synarm_C_bases-evhuber}{mask_psnr}{20.20}{0.12}{3}
\resultdef{metrics/synarm_C_bases-evhuber}{mask_ssim}{0.748}{0.005}{3}
\resultdef{metrics/synarm_C_bases-evhuber}{mid_lpips}{0.046}{0.001}{3}
\resultdef{metrics/synarm_C_bases-evhuber}{mid_mask_lpips}{0.107}{0.003}{3}
\resultdef{metrics/synarm_C_bases-evhuber}{mid_mask_psnr}{19.56}{0.07}{3}
\resultdef{metrics/synarm_C_bases-evhuber}{mid_mask_ssim}{0.706}{0.004}{3}
\resultdef{metrics/synarm_C_bases-evhuber}{mid_psnr}{27.39}{0.07}{3}
\resultdef{metrics/synarm_C_bases-evhuber}{mid_ssim}{0.940}{0.001}{3}
\resultdef{metrics/synarm_C_bases-evhuber}{n_dynamic}{40843}{1141}{3}
\resultdef{metrics/synarm_C_bases-evhuber}{n_static}{513633}{3602}{3}
\resultdef{metrics/synarm_C_bases-evhuber}{psnr}{28.01}{0.11}{3}
\resultdef{metrics/synarm_C_bases-evhuber}{ssim}{0.948}{0.001}{3}
\resultdef{metrics/synarm_C_bases-evhuber}{train_minutes}{50}{18}{3}
\resultdef{metrics/syneagle_C_bases}{iter_ms_p50}{20}{1}{3}
\resultdef{metrics/syneagle_C_bases}{iter_ms_p95}{21}{0}{3}
\resultdef{metrics/syneagle_C_bases}{lpips}{0.013}{0.000}{3}
\resultdef{metrics/syneagle_C_bases}{mask_lpips}{0.117}{0.001}{3}
\resultdef{metrics/syneagle_C_bases}{mask_psnr}{16.34}{0.02}{3}
\resultdef{metrics/syneagle_C_bases}{mask_ssim}{0.629}{0.001}{3}
\resultdef{metrics/syneagle_C_bases}{mid_lpips}{0.015}{0.000}{3}
\resultdef{metrics/syneagle_C_bases}{mid_mask_lpips}{0.144}{0.000}{3}
\resultdef{metrics/syneagle_C_bases}{mid_mask_psnr}{15.91}{0.01}{3}
\resultdef{metrics/syneagle_C_bases}{mid_mask_ssim}{0.600}{0.002}{3}
\resultdef{metrics/syneagle_C_bases}{mid_psnr}{29.28}{0.01}{3}
\resultdef{metrics/syneagle_C_bases}{mid_ssim}{0.979}{0.000}{3}
\resultdef{metrics/syneagle_C_bases}{n_dynamic}{9006}{280}{3}
\resultdef{metrics/syneagle_C_bases}{n_static}{598578}{3871}{3}
\resultdef{metrics/syneagle_C_bases}{psnr}{29.73}{0.02}{3}
\resultdef{metrics/syneagle_C_bases}{ssim}{0.981}{0.000}{3}
\resultdef{metrics/syneagle_C_bases}{train_minutes}{10}{0}{3}
\resultdef{metrics/syneagle_C_bases-evL1}{iter_ms_p50}{92}{1}{3}
\resultdef{metrics/syneagle_C_bases-evL1}{iter_ms_p95}{104}{1}{3}
\resultdef{metrics/syneagle_C_bases-evL1}{lpips}{0.024}{0.000}{3}
\resultdef{metrics/syneagle_C_bases-evL1}{mask_lpips}{0.127}{0.001}{3}
\resultdef{metrics/syneagle_C_bases-evL1}{mask_psnr}{19.85}{0.02}{3}
\resultdef{metrics/syneagle_C_bases-evL1}{mask_ssim}{0.753}{0.001}{3}
\resultdef{metrics/syneagle_C_bases-evL1}{mid_lpips}{0.025}{0.000}{3}
\resultdef{metrics/syneagle_C_bases-evL1}{mid_mask_lpips}{0.138}{0.001}{3}
\resultdef{metrics/syneagle_C_bases-evL1}{mid_mask_psnr}{19.44}{0.04}{3}
\resultdef{metrics/syneagle_C_bases-evL1}{mid_mask_ssim}{0.732}{0.002}{3}
\resultdef{metrics/syneagle_C_bases-evL1}{mid_psnr}{30.96}{0.02}{3}
\resultdef{metrics/syneagle_C_bases-evL1}{mid_ssim}{0.973}{0.000}{3}
\resultdef{metrics/syneagle_C_bases-evL1}{n_dynamic}{10435}{254}{3}
\resultdef{metrics/syneagle_C_bases-evL1}{n_static}{616328}{1793}{3}
\resultdef{metrics/syneagle_C_bases-evL1}{psnr}{31.32}{0.02}{3}
\resultdef{metrics/syneagle_C_bases-evL1}{ssim}{0.974}{0.000}{3}
\resultdef{metrics/syneagle_C_bases-evL1}{train_minutes}{40}{0}{3}
\resultdef{metrics/syneagle_C_bases-evL1-cgrad}{iter_ms_p50}{82}{0}{3}
\resultdef{metrics/syneagle_C_bases-evL1-cgrad}{iter_ms_p95}{91}{0}{3}
\resultdef{metrics/syneagle_C_bases-evL1-cgrad}{lpips}{0.024}{0.001}{3}
\resultdef{metrics/syneagle_C_bases-evL1-cgrad}{mask_lpips}{0.129}{0.002}{3}
\resultdef{metrics/syneagle_C_bases-evL1-cgrad}{mask_psnr}{19.81}{0.08}{3}
\resultdef{metrics/syneagle_C_bases-evL1-cgrad}{mask_ssim}{0.756}{0.004}{3}
\resultdef{metrics/syneagle_C_bases-evL1-cgrad}{mid_lpips}{0.025}{0.001}{3}
\resultdef{metrics/syneagle_C_bases-evL1-cgrad}{mid_mask_lpips}{0.141}{0.002}{3}
\resultdef{metrics/syneagle_C_bases-evL1-cgrad}{mid_mask_psnr}{19.43}{0.05}{3}
\resultdef{metrics/syneagle_C_bases-evL1-cgrad}{mid_mask_ssim}{0.735}{0.002}{3}
\resultdef{metrics/syneagle_C_bases-evL1-cgrad}{mid_psnr}{31.42}{0.15}{3}
\resultdef{metrics/syneagle_C_bases-evL1-cgrad}{mid_ssim}{0.977}{0.001}{3}
\resultdef{metrics/syneagle_C_bases-evL1-cgrad}{n_dynamic}{9870}{369}{3}
\resultdef{metrics/syneagle_C_bases-evL1-cgrad}{n_static}{465016}{7010}{3}
\resultdef{metrics/syneagle_C_bases-evL1-cgrad}{psnr}{31.78}{0.17}{3}
\resultdef{metrics/syneagle_C_bases-evL1-cgrad}{ssim}{0.979}{0.001}{3}
\resultdef{metrics/syneagle_C_bases-evL1-cgrad}{train_minutes}{36}{0}{3}
\resultdef{metrics/syneagle_C_bases-evL1-cgrad-drop10}{iter_ms_p50}{79}{1}{3}
\resultdef{metrics/syneagle_C_bases-evL1-cgrad-drop10}{iter_ms_p95}{86}{1}{3}
\resultdef{metrics/syneagle_C_bases-evL1-cgrad-drop10}{lpips}{0.071}{0.003}{3}
\resultdef{metrics/syneagle_C_bases-evL1-cgrad-drop10}{mask_lpips}{0.171}{0.002}{3}
\resultdef{metrics/syneagle_C_bases-evL1-cgrad-drop10}{mask_psnr}{18.63}{0.04}{3}
\resultdef{metrics/syneagle_C_bases-evL1-cgrad-drop10}{mask_ssim}{0.682}{0.004}{3}
\resultdef{metrics/syneagle_C_bases-evL1-cgrad-drop10}{mid_lpips}{0.075}{0.003}{3}
\resultdef{metrics/syneagle_C_bases-evL1-cgrad-drop10}{mid_mask_lpips}{0.191}{0.003}{3}
\resultdef{metrics/syneagle_C_bases-evL1-cgrad-drop10}{mid_mask_psnr}{18.05}{0.03}{3}
\resultdef{metrics/syneagle_C_bases-evL1-cgrad-drop10}{mid_mask_ssim}{0.647}{0.005}{3}
\resultdef{metrics/syneagle_C_bases-evL1-cgrad-drop10}{mid_psnr}{28.78}{0.28}{3}
\resultdef{metrics/syneagle_C_bases-evL1-cgrad-drop10}{mid_ssim}{0.956}{0.002}{3}
\resultdef{metrics/syneagle_C_bases-evL1-cgrad-drop10}{n_dynamic}{9474}{331}{3}
\resultdef{metrics/syneagle_C_bases-evL1-cgrad-drop10}{n_static}{479247}{7769}{3}
\resultdef{metrics/syneagle_C_bases-evL1-cgrad-drop10}{psnr}{29.34}{0.23}{3}
\resultdef{metrics/syneagle_C_bases-evL1-cgrad-drop10}{ssim}{0.959}{0.002}{3}
\resultdef{metrics/syneagle_C_bases-evL1-cgrad-drop10}{train_minutes}{35}{0}{3}
\resultdef{metrics/syneagle_C_bases-evL1-cgrad-smoke5k}{iter_ms_p50}{17}{}{1}
\resultdef{metrics/syneagle_C_bases-evL1-cgrad-smoke5k}{iter_ms_p95}{256}{}{1}
\resultdef{metrics/syneagle_C_bases-evL1-cgrad-smoke5k}{lpips}{0.032}{}{1}
\resultdef{metrics/syneagle_C_bases-evL1-cgrad-smoke5k}{mask_lpips}{0.199}{}{1}
\resultdef{metrics/syneagle_C_bases-evL1-cgrad-smoke5k}{mask_psnr}{18.53}{}{1}
\resultdef{metrics/syneagle_C_bases-evL1-cgrad-smoke5k}{mask_ssim}{0.697}{}{1}
\resultdef{metrics/syneagle_C_bases-evL1-cgrad-smoke5k}{mid_lpips}{0.032}{}{1}
\resultdef{metrics/syneagle_C_bases-evL1-cgrad-smoke5k}{mid_mask_lpips}{0.201}{}{1}
\resultdef{metrics/syneagle_C_bases-evL1-cgrad-smoke5k}{mid_mask_psnr}{18.34}{}{1}
\resultdef{metrics/syneagle_C_bases-evL1-cgrad-smoke5k}{mid_mask_ssim}{0.685}{}{1}
\resultdef{metrics/syneagle_C_bases-evL1-cgrad-smoke5k}{mid_psnr}{30.31}{}{1}
\resultdef{metrics/syneagle_C_bases-evL1-cgrad-smoke5k}{mid_ssim}{0.971}{}{1}
\resultdef{metrics/syneagle_C_bases-evL1-cgrad-smoke5k}{n_dynamic}{6735}{}{1}
\resultdef{metrics/syneagle_C_bases-evL1-cgrad-smoke5k}{n_static}{558334}{}{1}
\resultdef{metrics/syneagle_C_bases-evL1-cgrad-smoke5k}{psnr}{30.47}{}{1}
\resultdef{metrics/syneagle_C_bases-evL1-cgrad-smoke5k}{ssim}{0.972}{}{1}
\resultdef{metrics/syneagle_C_bases-evL1-cgrad-smoke5k}{train_minutes}{6}{}{1}
\resultdef{metrics/syneagle_C_bases-evL1-drop10}{iter_ms_p50}{103}{2}{3}
\resultdef{metrics/syneagle_C_bases-evL1-drop10}{iter_ms_p95}{115}{2}{3}
\resultdef{metrics/syneagle_C_bases-evL1-drop10}{lpips}{0.067}{0.003}{3}
\resultdef{metrics/syneagle_C_bases-evL1-drop10}{mask_lpips}{0.166}{0.003}{3}
\resultdef{metrics/syneagle_C_bases-evL1-drop10}{mask_psnr}{18.49}{0.07}{3}
\resultdef{metrics/syneagle_C_bases-evL1-drop10}{mask_ssim}{0.662}{0.005}{3}
\resultdef{metrics/syneagle_C_bases-evL1-drop10}{mid_lpips}{0.071}{0.003}{3}
\resultdef{metrics/syneagle_C_bases-evL1-drop10}{mid_mask_lpips}{0.186}{0.002}{3}
\resultdef{metrics/syneagle_C_bases-evL1-drop10}{mid_mask_psnr}{17.94}{0.05}{3}
\resultdef{metrics/syneagle_C_bases-evL1-drop10}{mid_mask_ssim}{0.627}{0.005}{3}
\resultdef{metrics/syneagle_C_bases-evL1-drop10}{mid_psnr}{27.86}{0.11}{3}
\resultdef{metrics/syneagle_C_bases-evL1-drop10}{mid_ssim}{0.941}{0.002}{3}
\resultdef{metrics/syneagle_C_bases-evL1-drop10}{n_dynamic}{11352}{403}{3}
\resultdef{metrics/syneagle_C_bases-evL1-drop10}{n_static}{818924}{1933}{3}
\resultdef{metrics/syneagle_C_bases-evL1-drop10}{psnr}{28.35}{0.08}{3}
\resultdef{metrics/syneagle_C_bases-evL1-drop10}{ssim}{0.946}{0.001}{3}
\resultdef{metrics/syneagle_C_bases-evL1-drop10}{train_minutes}{44}{1}{3}
\resultdef{metrics/syneagle_C_bases-evhuber}{iter_ms_p50}{83}{1}{3}
\resultdef{metrics/syneagle_C_bases-evhuber}{iter_ms_p95}{92}{1}{3}
\resultdef{metrics/syneagle_C_bases-evhuber}{lpips}{0.017}{0.000}{3}
\resultdef{metrics/syneagle_C_bases-evhuber}{mask_lpips}{0.104}{0.004}{3}
\resultdef{metrics/syneagle_C_bases-evhuber}{mask_psnr}{19.78}{0.15}{3}
\resultdef{metrics/syneagle_C_bases-evhuber}{mask_ssim}{0.762}{0.008}{3}
\resultdef{metrics/syneagle_C_bases-evhuber}{mid_lpips}{0.019}{0.000}{3}
\resultdef{metrics/syneagle_C_bases-evhuber}{mid_mask_lpips}{0.116}{0.004}{3}
\resultdef{metrics/syneagle_C_bases-evhuber}{mid_mask_psnr}{19.40}{0.08}{3}
\resultdef{metrics/syneagle_C_bases-evhuber}{mid_mask_ssim}{0.742}{0.007}{3}
\resultdef{metrics/syneagle_C_bases-evhuber}{mid_psnr}{31.43}{0.04}{3}
\resultdef{metrics/syneagle_C_bases-evhuber}{mid_ssim}{0.977}{0.000}{3}
\resultdef{metrics/syneagle_C_bases-evhuber}{n_dynamic}{10390}{27}{3}
\resultdef{metrics/syneagle_C_bases-evhuber}{n_static}{619746}{2914}{3}
\resultdef{metrics/syneagle_C_bases-evhuber}{psnr}{31.81}{0.09}{3}
\resultdef{metrics/syneagle_C_bases-evhuber}{ssim}{0.979}{0.001}{3}
\resultdef{metrics/syneagle_C_bases-evhuber}{train_minutes}{36}{0}{3}
\resultdef{metrics/syneagle_C_bases-evhuber-drop10}{iter_ms_p50}{88}{0}{3}
\resultdef{metrics/syneagle_C_bases-evhuber-drop10}{iter_ms_p95}{96}{0}{3}
\resultdef{metrics/syneagle_C_bases-evhuber-drop10}{lpips}{0.027}{0.001}{3}
\resultdef{metrics/syneagle_C_bases-evhuber-drop10}{mask_lpips}{0.127}{0.001}{3}
\resultdef{metrics/syneagle_C_bases-evhuber-drop10}{mask_psnr}{18.61}{0.04}{3}
\resultdef{metrics/syneagle_C_bases-evhuber-drop10}{mask_ssim}{0.694}{0.002}{3}
\resultdef{metrics/syneagle_C_bases-evhuber-drop10}{mid_lpips}{0.030}{0.001}{3}
\resultdef{metrics/syneagle_C_bases-evhuber-drop10}{mid_mask_lpips}{0.150}{0.002}{3}
\resultdef{metrics/syneagle_C_bases-evhuber-drop10}{mid_mask_psnr}{18.02}{0.04}{3}
\resultdef{metrics/syneagle_C_bases-evhuber-drop10}{mid_mask_ssim}{0.657}{0.003}{3}
\resultdef{metrics/syneagle_C_bases-evhuber-drop10}{mid_psnr}{29.23}{0.05}{3}
\resultdef{metrics/syneagle_C_bases-evhuber-drop10}{mid_ssim}{0.965}{0.001}{3}
\resultdef{metrics/syneagle_C_bases-evhuber-drop10}{n_dynamic}{10803}{250}{3}
\resultdef{metrics/syneagle_C_bases-evhuber-drop10}{n_static}{711377}{2590}{3}
\resultdef{metrics/syneagle_C_bases-evhuber-drop10}{psnr}{29.86}{0.04}{3}
\resultdef{metrics/syneagle_C_bases-evhuber-drop10}{ssim}{0.968}{0.001}{3}
\resultdef{metrics/syneagle_C_bases-evhuber-drop10}{train_minutes}{38}{0}{3}
\resultdef{metrics/syneagle_C_bases-smoke5k}{iter_ms_p50}{41}{}{1}
\resultdef{metrics/syneagle_C_bases-smoke5k}{iter_ms_p95}{83}{}{1}
\resultdef{metrics/syneagle_C_bases-smoke5k}{lpips}{0.021}{}{1}
\resultdef{metrics/syneagle_C_bases-smoke5k}{mask_lpips}{0.161}{}{1}
\resultdef{metrics/syneagle_C_bases-smoke5k}{mask_psnr}{16.86}{}{1}
\resultdef{metrics/syneagle_C_bases-smoke5k}{mask_ssim}{0.655}{}{1}
\resultdef{metrics/syneagle_C_bases-smoke5k}{mid_lpips}{0.022}{}{1}
\resultdef{metrics/syneagle_C_bases-smoke5k}{mid_mask_lpips}{0.171}{}{1}
\resultdef{metrics/syneagle_C_bases-smoke5k}{mid_mask_psnr}{16.51}{}{1}
\resultdef{metrics/syneagle_C_bases-smoke5k}{mid_mask_ssim}{0.638}{}{1}
\resultdef{metrics/syneagle_C_bases-smoke5k}{mid_psnr}{29.42}{}{1}
\resultdef{metrics/syneagle_C_bases-smoke5k}{mid_ssim}{0.976}{}{1}
\resultdef{metrics/syneagle_C_bases-smoke5k}{n_dynamic}{7978}{}{1}
\resultdef{metrics/syneagle_C_bases-smoke5k}{n_static}{542125}{}{1}
\resultdef{metrics/syneagle_C_bases-smoke5k}{psnr}{29.74}{}{1}
\resultdef{metrics/syneagle_C_bases-smoke5k}{ssim}{0.977}{}{1}
\resultdef{metrics/syneagle_C_bases-smoke5k}{train_minutes}{4}{}{1}
\resultdef{motionprior/bird_D_mp-M1evrate}{iter_ms_p50}{299}{}{1}
\resultdef{motionprior/bird_D_mp-M1evrate}{iter_ms_p95}{410}{}{1}
\resultdef{motionprior/bird_D_mp-M1evrate}{lpips}{0.096}{}{1}
\resultdef{motionprior/bird_D_mp-M1evrate}{mask_lpips}{0.195}{}{1}
\resultdef{motionprior/bird_D_mp-M1evrate}{mask_psnr}{23.23}{}{1}
\resultdef{motionprior/bird_D_mp-M1evrate}{mask_ssim}{0.676}{}{1}
\resultdef{motionprior/bird_D_mp-M1evrate}{mid_lpips}{0.117}{}{1}
\resultdef{motionprior/bird_D_mp-M1evrate}{mid_mask_lpips}{0.226}{}{1}
\resultdef{motionprior/bird_D_mp-M1evrate}{mid_mask_psnr}{23.27}{}{1}
\resultdef{motionprior/bird_D_mp-M1evrate}{mid_mask_ssim}{0.684}{}{1}
\resultdef{motionprior/bird_D_mp-M1evrate}{mid_psnr}{29.14}{}{1}
\resultdef{motionprior/bird_D_mp-M1evrate}{mid_ssim}{0.865}{}{1}
\resultdef{motionprior/bird_D_mp-M1evrate}{n_dynamic}{65839}{}{1}
\resultdef{motionprior/bird_D_mp-M1evrate}{n_static}{117646}{}{1}
\resultdef{motionprior/bird_D_mp-M1evrate}{psnr}{29.78}{}{1}
\resultdef{motionprior/bird_D_mp-M1evrate}{sensor_c_neg}{0.097}{}{1}
\resultdef{motionprior/bird_D_mp-M1evrate}{sensor_c_pos}{0.095}{}{1}
\resultdef{motionprior/bird_D_mp-M1evrate}{sensor_warp_max_dev}{0.300}{}{1}
\resultdef{motionprior/bird_D_mp-M1evrate}{ssim}{0.872}{}{1}
\resultdef{motionprior/bird_D_mp-M1evrate}{train_minutes}{136}{}{1}
\resultdef{motionprior/bird_D_mp-M2anchor}{iter_ms_p50}{289}{}{1}
\resultdef{motionprior/bird_D_mp-M2anchor}{iter_ms_p95}{380}{}{1}
\resultdef{motionprior/bird_D_mp-M2anchor}{lpips}{0.095}{}{1}
\resultdef{motionprior/bird_D_mp-M2anchor}{mask_lpips}{0.197}{}{1}
\resultdef{motionprior/bird_D_mp-M2anchor}{mask_psnr}{23.08}{}{1}
\resultdef{motionprior/bird_D_mp-M2anchor}{mask_ssim}{0.676}{}{1}
\resultdef{motionprior/bird_D_mp-M2anchor}{mid_lpips}{0.115}{}{1}
\resultdef{motionprior/bird_D_mp-M2anchor}{mid_mask_lpips}{0.229}{}{1}
\resultdef{motionprior/bird_D_mp-M2anchor}{mid_mask_psnr}{23.11}{}{1}
\resultdef{motionprior/bird_D_mp-M2anchor}{mid_mask_ssim}{0.683}{}{1}
\resultdef{motionprior/bird_D_mp-M2anchor}{mid_psnr}{29.12}{}{1}
\resultdef{motionprior/bird_D_mp-M2anchor}{mid_ssim}{0.866}{}{1}
\resultdef{motionprior/bird_D_mp-M2anchor}{n_dynamic}{66921}{}{1}
\resultdef{motionprior/bird_D_mp-M2anchor}{n_static}{102369}{}{1}
\resultdef{motionprior/bird_D_mp-M2anchor}{psnr}{29.68}{}{1}
\resultdef{motionprior/bird_D_mp-M2anchor}{sensor_c_neg}{0.097}{}{1}
\resultdef{motionprior/bird_D_mp-M2anchor}{sensor_c_pos}{0.096}{}{1}
\resultdef{motionprior/bird_D_mp-M2anchor}{sensor_warp_max_dev}{0.300}{}{1}
\resultdef{motionprior/bird_D_mp-M2anchor}{ssim}{0.873}{}{1}
\resultdef{motionprior/bird_D_mp-M2anchor}{train_minutes}{131}{}{1}
\resultdef{motionprior/excavator_D_mp-M1evrate}{iter_ms_p50}{352}{}{1}
\resultdef{motionprior/excavator_D_mp-M1evrate}{iter_ms_p95}{444}{}{1}
\resultdef{motionprior/excavator_D_mp-M1evrate}{lpips}{0.102}{}{1}
\resultdef{motionprior/excavator_D_mp-M1evrate}{mask_lpips}{0.146}{}{1}
\resultdef{motionprior/excavator_D_mp-M1evrate}{mask_psnr}{24.41}{}{1}
\resultdef{motionprior/excavator_D_mp-M1evrate}{mask_ssim}{0.762}{}{1}
\resultdef{motionprior/excavator_D_mp-M1evrate}{mid_lpips}{0.128}{}{1}
\resultdef{motionprior/excavator_D_mp-M1evrate}{mid_mask_lpips}{0.182}{}{1}
\resultdef{motionprior/excavator_D_mp-M1evrate}{mid_mask_psnr}{23.10}{}{1}
\resultdef{motionprior/excavator_D_mp-M1evrate}{mid_mask_ssim}{0.737}{}{1}
\resultdef{motionprior/excavator_D_mp-M1evrate}{mid_psnr}{28.19}{}{1}
\resultdef{motionprior/excavator_D_mp-M1evrate}{mid_ssim}{0.888}{}{1}
\resultdef{motionprior/excavator_D_mp-M1evrate}{n_dynamic}{26992}{}{1}
\resultdef{motionprior/excavator_D_mp-M1evrate}{n_static}{67474}{}{1}
\resultdef{motionprior/excavator_D_mp-M1evrate}{psnr}{29.54}{}{1}
\resultdef{motionprior/excavator_D_mp-M1evrate}{sensor_c_neg}{0.120}{}{1}
\resultdef{motionprior/excavator_D_mp-M1evrate}{sensor_c_pos}{0.116}{}{1}
\resultdef{motionprior/excavator_D_mp-M1evrate}{sensor_warp_max_dev}{0.281}{}{1}
\resultdef{motionprior/excavator_D_mp-M1evrate}{ssim}{0.900}{}{1}
\resultdef{motionprior/excavator_D_mp-M1evrate}{train_minutes}{157}{}{1}
\resultdef{motionprior/excavator_D_mp-M1evrate-smoke}{iter_ms_p50}{51}{}{1}
\resultdef{motionprior/excavator_D_mp-M1evrate-smoke}{iter_ms_p95}{352}{}{1}
\resultdef{motionprior/excavator_D_mp-M1evrate-smoke}{lpips}{0.183}{}{1}
\resultdef{motionprior/excavator_D_mp-M1evrate-smoke}{mask_lpips}{0.264}{}{1}
\resultdef{motionprior/excavator_D_mp-M1evrate-smoke}{mask_psnr}{20.25}{}{1}
\resultdef{motionprior/excavator_D_mp-M1evrate-smoke}{mask_ssim}{0.713}{}{1}
\resultdef{motionprior/excavator_D_mp-M1evrate-smoke}{mid_lpips}{0.204}{}{1}
\resultdef{motionprior/excavator_D_mp-M1evrate-smoke}{mid_mask_lpips}{0.281}{}{1}
\resultdef{motionprior/excavator_D_mp-M1evrate-smoke}{mid_mask_psnr}{19.34}{}{1}
\resultdef{motionprior/excavator_D_mp-M1evrate-smoke}{mid_mask_ssim}{0.700}{}{1}
\resultdef{motionprior/excavator_D_mp-M1evrate-smoke}{mid_psnr}{23.95}{}{1}
\resultdef{motionprior/excavator_D_mp-M1evrate-smoke}{mid_ssim}{0.872}{}{1}
\resultdef{motionprior/excavator_D_mp-M1evrate-smoke}{n_dynamic}{18509}{}{1}
\resultdef{motionprior/excavator_D_mp-M1evrate-smoke}{n_static}{55461}{}{1}
\resultdef{motionprior/excavator_D_mp-M1evrate-smoke}{psnr}{25.07}{}{1}
\resultdef{motionprior/excavator_D_mp-M1evrate-smoke}{sensor_c_neg}{0.187}{}{1}
\resultdef{motionprior/excavator_D_mp-M1evrate-smoke}{sensor_c_pos}{0.180}{}{1}
\resultdef{motionprior/excavator_D_mp-M1evrate-smoke}{sensor_warp_max_dev}{0.000}{}{1}
\resultdef{motionprior/excavator_D_mp-M1evrate-smoke}{ssim}{0.879}{}{1}
\resultdef{motionprior/excavator_D_mp-M1evrate-smoke}{train_minutes}{9}{}{1}
\resultdef{motionprior/excavator_D_mp-M2anchor}{iter_ms_p50}{342}{}{1}
\resultdef{motionprior/excavator_D_mp-M2anchor}{iter_ms_p95}{433}{}{1}
\resultdef{motionprior/excavator_D_mp-M2anchor}{lpips}{0.104}{}{1}
\resultdef{motionprior/excavator_D_mp-M2anchor}{mask_lpips}{0.147}{}{1}
\resultdef{motionprior/excavator_D_mp-M2anchor}{mask_psnr}{24.44}{}{1}
\resultdef{motionprior/excavator_D_mp-M2anchor}{mask_ssim}{0.761}{}{1}
\resultdef{motionprior/excavator_D_mp-M2anchor}{mid_lpips}{0.131}{}{1}
\resultdef{motionprior/excavator_D_mp-M2anchor}{mid_mask_lpips}{0.185}{}{1}
\resultdef{motionprior/excavator_D_mp-M2anchor}{mid_mask_psnr}{23.10}{}{1}
\resultdef{motionprior/excavator_D_mp-M2anchor}{mid_mask_ssim}{0.735}{}{1}
\resultdef{motionprior/excavator_D_mp-M2anchor}{mid_psnr}{28.09}{}{1}
\resultdef{motionprior/excavator_D_mp-M2anchor}{mid_ssim}{0.887}{}{1}
\resultdef{motionprior/excavator_D_mp-M2anchor}{n_dynamic}{23305}{}{1}
\resultdef{motionprior/excavator_D_mp-M2anchor}{n_static}{75882}{}{1}
\resultdef{motionprior/excavator_D_mp-M2anchor}{psnr}{29.46}{}{1}
\resultdef{motionprior/excavator_D_mp-M2anchor}{sensor_c_neg}{0.120}{}{1}
\resultdef{motionprior/excavator_D_mp-M2anchor}{sensor_c_pos}{0.116}{}{1}
\resultdef{motionprior/excavator_D_mp-M2anchor}{sensor_warp_max_dev}{0.282}{}{1}
\resultdef{motionprior/excavator_D_mp-M2anchor}{ssim}{0.899}{}{1}
\resultdef{motionprior/excavator_D_mp-M2anchor}{train_minutes}{153}{}{1}
\resultdef{motionprior/excavator_D_mp-M2anchor-smoke}{iter_ms_p50}{46}{}{1}
\resultdef{motionprior/excavator_D_mp-M2anchor-smoke}{iter_ms_p95}{340}{}{1}
\resultdef{motionprior/excavator_D_mp-M2anchor-smoke}{lpips}{0.178}{}{1}
\resultdef{motionprior/excavator_D_mp-M2anchor-smoke}{mask_lpips}{0.261}{}{1}
\resultdef{motionprior/excavator_D_mp-M2anchor-smoke}{mask_psnr}{20.47}{}{1}
\resultdef{motionprior/excavator_D_mp-M2anchor-smoke}{mask_ssim}{0.712}{}{1}
\resultdef{motionprior/excavator_D_mp-M2anchor-smoke}{mid_lpips}{0.197}{}{1}
\resultdef{motionprior/excavator_D_mp-M2anchor-smoke}{mid_mask_lpips}{0.285}{}{1}
\resultdef{motionprior/excavator_D_mp-M2anchor-smoke}{mid_mask_psnr}{19.48}{}{1}
\resultdef{motionprior/excavator_D_mp-M2anchor-smoke}{mid_mask_ssim}{0.698}{}{1}
\resultdef{motionprior/excavator_D_mp-M2anchor-smoke}{mid_psnr}{24.35}{}{1}
\resultdef{motionprior/excavator_D_mp-M2anchor-smoke}{mid_ssim}{0.873}{}{1}
\resultdef{motionprior/excavator_D_mp-M2anchor-smoke}{n_dynamic}{18944}{}{1}
\resultdef{motionprior/excavator_D_mp-M2anchor-smoke}{n_static}{52923}{}{1}
\resultdef{motionprior/excavator_D_mp-M2anchor-smoke}{psnr}{25.35}{}{1}
\resultdef{motionprior/excavator_D_mp-M2anchor-smoke}{sensor_c_neg}{0.187}{}{1}
\resultdef{motionprior/excavator_D_mp-M2anchor-smoke}{sensor_c_pos}{0.180}{}{1}
\resultdef{motionprior/excavator_D_mp-M2anchor-smoke}{sensor_warp_max_dev}{0.000}{}{1}
\resultdef{motionprior/excavator_D_mp-M2anchor-smoke}{ssim}{0.880}{}{1}
\resultdef{motionprior/excavator_D_mp-M2anchor-smoke}{train_minutes}{9}{}{1}
\resultdef{motionprior/jeep_posefix_C_mp-M1evrate}{iter_ms_p50}{291}{}{1}
\resultdef{motionprior/jeep_posefix_C_mp-M1evrate}{iter_ms_p95}{377}{}{1}
\resultdef{motionprior/jeep_posefix_C_mp-M1evrate}{lpips}{0.048}{}{1}
\resultdef{motionprior/jeep_posefix_C_mp-M1evrate}{mask_lpips}{0.097}{}{1}
\resultdef{motionprior/jeep_posefix_C_mp-M1evrate}{mask_psnr}{25.97}{}{1}
\resultdef{motionprior/jeep_posefix_C_mp-M1evrate}{mask_ssim}{0.747}{}{1}
\resultdef{motionprior/jeep_posefix_C_mp-M1evrate}{mid_lpips}{0.051}{}{1}
\resultdef{motionprior/jeep_posefix_C_mp-M1evrate}{mid_mask_lpips}{0.103}{}{1}
\resultdef{motionprior/jeep_posefix_C_mp-M1evrate}{mid_mask_psnr}{25.47}{}{1}
\resultdef{motionprior/jeep_posefix_C_mp-M1evrate}{mid_mask_ssim}{0.730}{}{1}
\resultdef{motionprior/jeep_posefix_C_mp-M1evrate}{mid_psnr}{30.53}{}{1}
\resultdef{motionprior/jeep_posefix_C_mp-M1evrate}{mid_ssim}{0.880}{}{1}
\resultdef{motionprior/jeep_posefix_C_mp-M1evrate}{n_dynamic}{28569}{}{1}
\resultdef{motionprior/jeep_posefix_C_mp-M1evrate}{n_static}{73229}{}{1}
\resultdef{motionprior/jeep_posefix_C_mp-M1evrate}{psnr}{31.10}{}{1}
\resultdef{motionprior/jeep_posefix_C_mp-M1evrate}{sensor_c_neg}{0.109}{}{1}
\resultdef{motionprior/jeep_posefix_C_mp-M1evrate}{sensor_c_pos}{0.107}{}{1}
\resultdef{motionprior/jeep_posefix_C_mp-M1evrate}{sensor_warp_max_dev}{0.259}{}{1}
\resultdef{motionprior/jeep_posefix_C_mp-M1evrate}{ssim}{0.885}{}{1}
\resultdef{motionprior/jeep_posefix_C_mp-M1evrate}{train_minutes}{132}{}{1}
\resultdef{multiview/syntheagle4_C_cam1-F10}{iter_ms_p50}{72}{0}{3}
\resultdef{multiview/syntheagle4_C_cam1-F10}{iter_ms_p95}{106}{1}{3}
\resultdef{multiview/syntheagle4_C_cam1-F10}{lpips}{0.019}{0.000}{3}
\resultdef{multiview/syntheagle4_C_cam1-F10}{mask_lpips}{0.156}{0.001}{3}
\resultdef{multiview/syntheagle4_C_cam1-F10}{mask_psnr}{19.08}{0.04}{3}
\resultdef{multiview/syntheagle4_C_cam1-F10}{mask_ssim}{0.738}{0.002}{3}
\resultdef{multiview/syntheagle4_C_cam1-F10}{mid_lpips}{0.020}{0.000}{3}
\resultdef{multiview/syntheagle4_C_cam1-F10}{mid_mask_lpips}{0.163}{0.001}{3}
\resultdef{multiview/syntheagle4_C_cam1-F10}{mid_mask_psnr}{18.56}{0.04}{3}
\resultdef{multiview/syntheagle4_C_cam1-F10}{mid_mask_ssim}{0.716}{0.001}{3}
\resultdef{multiview/syntheagle4_C_cam1-F10}{mid_psnr}{31.31}{0.04}{3}
\resultdef{multiview/syntheagle4_C_cam1-F10}{mid_ssim}{0.984}{0.000}{3}
\resultdef{multiview/syntheagle4_C_cam1-F10}{n_dynamic}{9047}{644}{3}
\resultdef{multiview/syntheagle4_C_cam1-F10}{n_static}{150289}{815}{3}
\resultdef{multiview/syntheagle4_C_cam1-F10}{psnr}{31.83}{0.04}{3}
\resultdef{multiview/syntheagle4_C_cam1-F10}{ssim}{0.986}{0.000}{3}
\resultdef{multiview/syntheagle4_C_cam1-F10}{train_minutes}{34}{0}{3}
\resultdef{multiview/syntheagle4_C_cam1-RGB}{iter_ms_p50}{15}{0}{3}
\resultdef{multiview/syntheagle4_C_cam1-RGB}{iter_ms_p95}{16}{0}{3}
\resultdef{multiview/syntheagle4_C_cam1-RGB}{lpips}{0.010}{0.000}{3}
\resultdef{multiview/syntheagle4_C_cam1-RGB}{mask_lpips}{0.085}{0.001}{3}
\resultdef{multiview/syntheagle4_C_cam1-RGB}{mask_psnr}{17.01}{0.03}{3}
\resultdef{multiview/syntheagle4_C_cam1-RGB}{mask_ssim}{0.672}{0.002}{3}
\resultdef{multiview/syntheagle4_C_cam1-RGB}{mid_lpips}{0.013}{0.000}{3}
\resultdef{multiview/syntheagle4_C_cam1-RGB}{mid_mask_lpips}{0.111}{0.001}{3}
\resultdef{multiview/syntheagle4_C_cam1-RGB}{mid_mask_psnr}{16.37}{0.05}{3}
\resultdef{multiview/syntheagle4_C_cam1-RGB}{mid_mask_ssim}{0.630}{0.003}{3}
\resultdef{multiview/syntheagle4_C_cam1-RGB}{mid_psnr}{29.08}{0.06}{3}
\resultdef{multiview/syntheagle4_C_cam1-RGB}{mid_ssim}{0.980}{0.000}{3}
\resultdef{multiview/syntheagle4_C_cam1-RGB}{n_dynamic}{16925}{638}{3}
\resultdef{multiview/syntheagle4_C_cam1-RGB}{n_static}{123735}{771}{3}
\resultdef{multiview/syntheagle4_C_cam1-RGB}{psnr}{29.75}{0.03}{3}
\resultdef{multiview/syntheagle4_C_cam1-RGB}{ssim}{0.982}{0.000}{3}
\resultdef{multiview/syntheagle4_C_cam1-RGB}{train_minutes}{7}{0}{3}
\resultdef{multiview/syntheagle4_C_cam4-F10}{iter_ms_p50}{72}{0}{3}
\resultdef{multiview/syntheagle4_C_cam4-F10}{iter_ms_p95}{107}{0}{3}
\resultdef{multiview/syntheagle4_C_cam4-F10}{lpips}{0.022}{0.000}{3}
\resultdef{multiview/syntheagle4_C_cam4-F10}{mask_lpips}{0.224}{0.001}{3}
\resultdef{multiview/syntheagle4_C_cam4-F10}{mask_psnr}{18.70}{0.02}{3}
\resultdef{multiview/syntheagle4_C_cam4-F10}{mask_ssim}{0.707}{0.001}{3}
\resultdef{multiview/syntheagle4_C_cam4-F10}{mid_lpips}{0.022}{0.000}{3}
\resultdef{multiview/syntheagle4_C_cam4-F10}{mid_mask_lpips}{0.230}{0.001}{3}
\resultdef{multiview/syntheagle4_C_cam4-F10}{mid_mask_psnr}{18.40}{0.03}{3}
\resultdef{multiview/syntheagle4_C_cam4-F10}{mid_mask_ssim}{0.693}{0.001}{3}
\resultdef{multiview/syntheagle4_C_cam4-F10}{mid_psnr}{31.91}{0.02}{3}
\resultdef{multiview/syntheagle4_C_cam4-F10}{mid_ssim}{0.986}{0.000}{3}
\resultdef{multiview/syntheagle4_C_cam4-F10}{n_dynamic}{7908}{307}{3}
\resultdef{multiview/syntheagle4_C_cam4-F10}{n_static}{503335}{6752}{3}
\resultdef{multiview/syntheagle4_C_cam4-F10}{psnr}{32.22}{0.01}{3}
\resultdef{multiview/syntheagle4_C_cam4-F10}{ssim}{0.986}{0.000}{3}
\resultdef{multiview/syntheagle4_C_cam4-F10}{train_minutes}{34}{0}{3}
\resultdef{multiview/syntheagle4_C_cam4-RGB}{iter_ms_p50}{17}{0}{3}
\resultdef{multiview/syntheagle4_C_cam4-RGB}{iter_ms_p95}{18}{0}{3}
\resultdef{multiview/syntheagle4_C_cam4-RGB}{lpips}{0.013}{0.000}{3}
\resultdef{multiview/syntheagle4_C_cam4-RGB}{mask_lpips}{0.125}{0.001}{3}
\resultdef{multiview/syntheagle4_C_cam4-RGB}{mask_psnr}{17.33}{0.02}{3}
\resultdef{multiview/syntheagle4_C_cam4-RGB}{mask_ssim}{0.665}{0.001}{3}
\resultdef{multiview/syntheagle4_C_cam4-RGB}{mid_lpips}{0.015}{0.000}{3}
\resultdef{multiview/syntheagle4_C_cam4-RGB}{mid_mask_lpips}{0.147}{0.001}{3}
\resultdef{multiview/syntheagle4_C_cam4-RGB}{mid_mask_psnr}{16.87}{0.02}{3}
\resultdef{multiview/syntheagle4_C_cam4-RGB}{mid_mask_ssim}{0.636}{0.001}{3}
\resultdef{multiview/syntheagle4_C_cam4-RGB}{mid_psnr}{30.37}{0.02}{3}
\resultdef{multiview/syntheagle4_C_cam4-RGB}{mid_ssim}{0.983}{0.000}{3}
\resultdef{multiview/syntheagle4_C_cam4-RGB}{n_dynamic}{15669}{772}{3}
\resultdef{multiview/syntheagle4_C_cam4-RGB}{n_static}{463218}{4283}{3}
\resultdef{multiview/syntheagle4_C_cam4-RGB}{psnr}{30.85}{0.01}{3}
\resultdef{multiview/syntheagle4_C_cam4-RGB}{ssim}{0.985}{0.000}{3}
\resultdef{multiview/syntheagle4_C_cam4-RGB}{train_minutes}{8}{0}{3}
\resultdef{multiview/syntheagle4_C_cam4xv-F10}{iter_ms_p50}{73}{10}{3}
\resultdef{multiview/syntheagle4_C_cam4xv-F10}{iter_ms_p95}{110}{17}{3}
\resultdef{multiview/syntheagle4_C_cam4xv-F10}{lpips}{0.021}{0.000}{3}
\resultdef{multiview/syntheagle4_C_cam4xv-F10}{mask_lpips}{0.214}{0.001}{3}
\resultdef{multiview/syntheagle4_C_cam4xv-F10}{mask_psnr}{18.40}{0.02}{3}
\resultdef{multiview/syntheagle4_C_cam4xv-F10}{mask_ssim}{0.704}{0.000}{3}
\resultdef{multiview/syntheagle4_C_cam4xv-F10}{mid_lpips}{0.021}{0.000}{3}
\resultdef{multiview/syntheagle4_C_cam4xv-F10}{mid_mask_lpips}{0.216}{0.001}{3}
\resultdef{multiview/syntheagle4_C_cam4xv-F10}{mid_mask_psnr}{18.41}{0.02}{3}
\resultdef{multiview/syntheagle4_C_cam4xv-F10}{mid_mask_ssim}{0.704}{0.000}{3}
\resultdef{multiview/syntheagle4_C_cam4xv-F10}{mid_psnr}{31.92}{0.00}{3}
\resultdef{multiview/syntheagle4_C_cam4xv-F10}{mid_ssim}{0.986}{0.000}{3}
\resultdef{multiview/syntheagle4_C_cam4xv-F10}{n_dynamic}{1475}{198}{3}
\resultdef{multiview/syntheagle4_C_cam4xv-F10}{n_static}{514154}{4444}{3}
\resultdef{multiview/syntheagle4_C_cam4xv-F10}{psnr}{31.92}{0.00}{3}
\resultdef{multiview/syntheagle4_C_cam4xv-F10}{ssim}{0.986}{0.000}{3}
\resultdef{multiview/syntheagle4_C_cam4xv-F10}{train_minutes}{35}{5}{3}
\resultdef{multiview/syntheagle4_C_ev4rgb1-F10}{iter_ms_p50}{51}{1}{3}
\resultdef{multiview/syntheagle4_C_ev4rgb1-F10}{iter_ms_p95}{89}{3}{3}
\resultdef{multiview/syntheagle4_C_ev4rgb1-F10}{lpips}{0.021}{0.000}{3}
\resultdef{multiview/syntheagle4_C_ev4rgb1-F10}{mask_lpips}{0.170}{0.002}{3}
\resultdef{multiview/syntheagle4_C_ev4rgb1-F10}{mask_psnr}{18.43}{0.02}{3}
\resultdef{multiview/syntheagle4_C_ev4rgb1-F10}{mask_ssim}{0.729}{0.001}{3}
\resultdef{multiview/syntheagle4_C_ev4rgb1-F10}{mid_lpips}{0.021}{0.000}{3}
\resultdef{multiview/syntheagle4_C_ev4rgb1-F10}{mid_mask_lpips}{0.171}{0.003}{3}
\resultdef{multiview/syntheagle4_C_ev4rgb1-F10}{mid_mask_psnr}{18.27}{0.02}{3}
\resultdef{multiview/syntheagle4_C_ev4rgb1-F10}{mid_mask_ssim}{0.724}{0.003}{3}
\resultdef{multiview/syntheagle4_C_ev4rgb1-F10}{mid_psnr}{31.02}{0.01}{3}
\resultdef{multiview/syntheagle4_C_ev4rgb1-F10}{mid_ssim}{0.985}{0.000}{3}
\resultdef{multiview/syntheagle4_C_ev4rgb1-F10}{n_dynamic}{1439}{667}{3}
\resultdef{multiview/syntheagle4_C_ev4rgb1-F10}{n_static}{129590}{13164}{3}
\resultdef{multiview/syntheagle4_C_ev4rgb1-F10}{psnr}{31.19}{0.03}{3}
\resultdef{multiview/syntheagle4_C_ev4rgb1-F10}{ssim}{0.985}{0.000}{3}
\resultdef{multiview/syntheagle4_C_ev4rgb1-F10}{train_minutes}{26}{0}{3}
\resultdef{multiview/syntheagle4_C_novel3-F10}{iter_ms_p50}{62}{7}{3}
\resultdef{multiview/syntheagle4_C_novel3-F10}{iter_ms_p95}{95}{10}{3}
\resultdef{multiview/syntheagle4_C_novel3-F10}{lpips}{0.022}{0.000}{3}
\resultdef{multiview/syntheagle4_C_novel3-F10}{mask_lpips}{0.211}{0.001}{3}
\resultdef{multiview/syntheagle4_C_novel3-F10}{mask_psnr}{18.68}{0.01}{3}
\resultdef{multiview/syntheagle4_C_novel3-F10}{mask_ssim}{0.714}{0.001}{3}
\resultdef{multiview/syntheagle4_C_novel3-F10}{mid_lpips}{0.022}{0.000}{3}
\resultdef{multiview/syntheagle4_C_novel3-F10}{mid_mask_lpips}{0.217}{0.001}{3}
\resultdef{multiview/syntheagle4_C_novel3-F10}{mid_mask_psnr}{18.36}{0.00}{3}
\resultdef{multiview/syntheagle4_C_novel3-F10}{mid_mask_ssim}{0.700}{0.001}{3}
\resultdef{multiview/syntheagle4_C_novel3-F10}{mid_psnr}{31.67}{0.00}{3}
\resultdef{multiview/syntheagle4_C_novel3-F10}{mid_ssim}{0.986}{0.000}{3}
\resultdef{multiview/syntheagle4_C_novel3-F10}{n_dynamic}{7133}{148}{3}
\resultdef{multiview/syntheagle4_C_novel3-F10}{n_static}{401524}{6166}{3}
\resultdef{multiview/syntheagle4_C_novel3-F10}{psnr}{31.99}{0.01}{3}
\resultdef{multiview/syntheagle4_C_novel3-F10}{ssim}{0.986}{0.000}{3}
\resultdef{multiview/syntheagle4_C_novel3-F10}{train_minutes}{30}{3}{3}
\resultdef{mv4/syntheagle4s_C_mv4_birth_smoke}{iter_ms_p50}{113}{}{1}
\resultdef{mv4/syntheagle4s_C_mv4_birth_smoke}{iter_ms_p95}{222}{}{1}
\resultdef{mv4/syntheagle4s_C_mv4_birth_smoke}{lpips}{0.028}{}{1}
\resultdef{mv4/syntheagle4s_C_mv4_birth_smoke}{mask_lpips}{0.277}{}{1}
\resultdef{mv4/syntheagle4s_C_mv4_birth_smoke}{mask_psnr}{18.36}{}{1}
\resultdef{mv4/syntheagle4s_C_mv4_birth_smoke}{mask_ssim}{0.679}{}{1}
\resultdef{mv4/syntheagle4s_C_mv4_birth_smoke}{mid_lpips}{0.028}{}{1}
\resultdef{mv4/syntheagle4s_C_mv4_birth_smoke}{mid_mask_lpips}{0.277}{}{1}
\resultdef{mv4/syntheagle4s_C_mv4_birth_smoke}{mid_mask_psnr}{18.29}{}{1}
\resultdef{mv4/syntheagle4s_C_mv4_birth_smoke}{mid_mask_ssim}{0.674}{}{1}
\resultdef{mv4/syntheagle4s_C_mv4_birth_smoke}{mid_psnr}{31.45}{}{1}
\resultdef{mv4/syntheagle4s_C_mv4_birth_smoke}{mid_ssim}{0.983}{}{1}
\resultdef{mv4/syntheagle4s_C_mv4_birth_smoke}{n_dynamic}{9539}{}{1}
\resultdef{mv4/syntheagle4s_C_mv4_birth_smoke}{n_static}{304326}{}{1}
\resultdef{mv4/syntheagle4s_C_mv4_birth_smoke}{psnr}{31.52}{}{1}
\resultdef{mv4/syntheagle4s_C_mv4_birth_smoke}{ssim}{0.983}{}{1}
\resultdef{mv4/syntheagle4s_C_mv4_birth_smoke}{train_minutes}{5}{}{1}
\resultdef{mv4/syntheagle4s_C_mv4_smoke_eventSH}{iter_ms_p50}{289}{}{1}
\resultdef{mv4/syntheagle4s_C_mv4_smoke_eventSH}{iter_ms_p95}{644}{}{1}
\resultdef{mv4/syntheagle4s_C_mv4_smoke_eventSH}{lpips}{0.028}{}{1}
\resultdef{mv4/syntheagle4s_C_mv4_smoke_eventSH}{mask_lpips}{0.275}{}{1}
\resultdef{mv4/syntheagle4s_C_mv4_smoke_eventSH}{mask_psnr}{18.36}{}{1}
\resultdef{mv4/syntheagle4s_C_mv4_smoke_eventSH}{mask_ssim}{0.679}{}{1}
\resultdef{mv4/syntheagle4s_C_mv4_smoke_eventSH}{mid_lpips}{0.028}{}{1}
\resultdef{mv4/syntheagle4s_C_mv4_smoke_eventSH}{mid_mask_lpips}{0.276}{}{1}
\resultdef{mv4/syntheagle4s_C_mv4_smoke_eventSH}{mid_mask_psnr}{18.29}{}{1}
\resultdef{mv4/syntheagle4s_C_mv4_smoke_eventSH}{mid_mask_ssim}{0.675}{}{1}
\resultdef{mv4/syntheagle4s_C_mv4_smoke_eventSH}{mid_psnr}{31.46}{}{1}
\resultdef{mv4/syntheagle4s_C_mv4_smoke_eventSH}{mid_ssim}{0.983}{}{1}
\resultdef{mv4/syntheagle4s_C_mv4_smoke_eventSH}{n_dynamic}{9675}{}{1}
\resultdef{mv4/syntheagle4s_C_mv4_smoke_eventSH}{n_static}{304877}{}{1}
\resultdef{mv4/syntheagle4s_C_mv4_smoke_eventSH}{psnr}{31.53}{}{1}
\resultdef{mv4/syntheagle4s_C_mv4_smoke_eventSH}{ssim}{0.983}{}{1}
\resultdef{mv4/syntheagle4s_C_mv4_smoke_eventSH}{train_minutes}{12}{}{1}
\resultdef{mv4/syntheagle4s_C_mv4_smoke_mvtangent}{iter_ms_p50}{463}{}{1}
\resultdef{mv4/syntheagle4s_C_mv4_smoke_mvtangent}{iter_ms_p95}{817}{}{1}
\resultdef{mv4/syntheagle4s_C_mv4_smoke_mvtangent}{lpips}{0.028}{}{1}
\resultdef{mv4/syntheagle4s_C_mv4_smoke_mvtangent}{mask_lpips}{0.276}{}{1}
\resultdef{mv4/syntheagle4s_C_mv4_smoke_mvtangent}{mask_psnr}{18.37}{}{1}
\resultdef{mv4/syntheagle4s_C_mv4_smoke_mvtangent}{mask_ssim}{0.680}{}{1}
\resultdef{mv4/syntheagle4s_C_mv4_smoke_mvtangent}{mid_lpips}{0.028}{}{1}
\resultdef{mv4/syntheagle4s_C_mv4_smoke_mvtangent}{mid_mask_lpips}{0.277}{}{1}
\resultdef{mv4/syntheagle4s_C_mv4_smoke_mvtangent}{mid_mask_psnr}{18.29}{}{1}
\resultdef{mv4/syntheagle4s_C_mv4_smoke_mvtangent}{mid_mask_ssim}{0.675}{}{1}
\resultdef{mv4/syntheagle4s_C_mv4_smoke_mvtangent}{mid_psnr}{31.46}{}{1}
\resultdef{mv4/syntheagle4s_C_mv4_smoke_mvtangent}{mid_ssim}{0.983}{}{1}
\resultdef{mv4/syntheagle4s_C_mv4_smoke_mvtangent}{n_dynamic}{9511}{}{1}
\resultdef{mv4/syntheagle4s_C_mv4_smoke_mvtangent}{n_static}{304798}{}{1}
\resultdef{mv4/syntheagle4s_C_mv4_smoke_mvtangent}{psnr}{31.54}{}{1}
\resultdef{mv4/syntheagle4s_C_mv4_smoke_mvtangent}{ssim}{0.983}{}{1}
\resultdef{mv4/syntheagle4s_C_mv4_smoke_mvtangent}{train_minutes}{17}{}{1}
\resultdef{mv4/syntheagle4s_C_mv4_smoke_tides_cal}{iter_ms_p50}{351}{}{1}
\resultdef{mv4/syntheagle4s_C_mv4_smoke_tides_cal}{iter_ms_p95}{780}{}{1}
\resultdef{mv4/syntheagle4s_C_mv4_smoke_tides_cal}{lpips}{0.028}{}{1}
\resultdef{mv4/syntheagle4s_C_mv4_smoke_tides_cal}{mask_lpips}{0.276}{}{1}
\resultdef{mv4/syntheagle4s_C_mv4_smoke_tides_cal}{mask_psnr}{18.35}{}{1}
\resultdef{mv4/syntheagle4s_C_mv4_smoke_tides_cal}{mask_ssim}{0.678}{}{1}
\resultdef{mv4/syntheagle4s_C_mv4_smoke_tides_cal}{mid_lpips}{0.028}{}{1}
\resultdef{mv4/syntheagle4s_C_mv4_smoke_tides_cal}{mid_mask_lpips}{0.276}{}{1}
\resultdef{mv4/syntheagle4s_C_mv4_smoke_tides_cal}{mid_mask_psnr}{18.27}{}{1}
\resultdef{mv4/syntheagle4s_C_mv4_smoke_tides_cal}{mid_mask_ssim}{0.673}{}{1}
\resultdef{mv4/syntheagle4s_C_mv4_smoke_tides_cal}{mid_psnr}{31.44}{}{1}
\resultdef{mv4/syntheagle4s_C_mv4_smoke_tides_cal}{mid_ssim}{0.982}{}{1}
\resultdef{mv4/syntheagle4s_C_mv4_smoke_tides_cal}{n_dynamic}{9782}{}{1}
\resultdef{mv4/syntheagle4s_C_mv4_smoke_tides_cal}{n_static}{303506}{}{1}
\resultdef{mv4/syntheagle4s_C_mv4_smoke_tides_cal}{psnr}{31.51}{}{1}
\resultdef{mv4/syntheagle4s_C_mv4_smoke_tides_cal}{ssim}{0.983}{}{1}
\resultdef{mv4/syntheagle4s_C_mv4_smoke_tides_cal}{train_minutes}{14}{}{1}
\resultdef{mvheld/syntheagle4s_C_mvheld_F10_3cam}{iter_ms_p50}{65}{}{1}
\resultdef{mvheld/syntheagle4s_C_mvheld_F10_3cam}{iter_ms_p95}{106}{}{1}
\resultdef{mvheld/syntheagle4s_C_mvheld_F10_3cam}{lpips}{0.018}{}{1}
\resultdef{mvheld/syntheagle4s_C_mvheld_F10_3cam}{mask_lpips}{0.162}{}{1}
\resultdef{mvheld/syntheagle4s_C_mvheld_F10_3cam}{mask_psnr}{20.74}{}{1}
\resultdef{mvheld/syntheagle4s_C_mvheld_F10_3cam}{mask_ssim}{0.798}{}{1}
\resultdef{mvheld/syntheagle4s_C_mvheld_F10_3cam}{mid_lpips}{0.018}{}{1}
\resultdef{mvheld/syntheagle4s_C_mvheld_F10_3cam}{mid_mask_lpips}{0.167}{}{1}
\resultdef{mvheld/syntheagle4s_C_mvheld_F10_3cam}{mid_mask_psnr}{20.11}{}{1}
\resultdef{mvheld/syntheagle4s_C_mvheld_F10_3cam}{mid_mask_ssim}{0.771}{}{1}
\resultdef{mvheld/syntheagle4s_C_mvheld_F10_3cam}{mid_psnr}{33.18}{}{1}
\resultdef{mvheld/syntheagle4s_C_mvheld_F10_3cam}{mid_ssim}{0.989}{}{1}
\resultdef{mvheld/syntheagle4s_C_mvheld_F10_3cam}{n_dynamic}{16503}{}{1}
\resultdef{mvheld/syntheagle4s_C_mvheld_F10_3cam}{n_static}{380721}{}{1}
\resultdef{mvheld/syntheagle4s_C_mvheld_F10_3cam}{psnr}{33.82}{}{1}
\resultdef{mvheld/syntheagle4s_C_mvheld_F10_3cam}{ssim}{0.990}{}{1}
\resultdef{mvheld/syntheagle4s_C_mvheld_F10_3cam}{train_minutes}{30}{}{1}
\resultdef{mvheld/syntheagle4s_C_mvheld_RGBonly_3cam}{iter_ms_p50}{8}{}{1}
\resultdef{mvheld/syntheagle4s_C_mvheld_RGBonly_3cam}{iter_ms_p95}{13}{}{1}
\resultdef{mvheld/syntheagle4s_C_mvheld_RGBonly_3cam}{lpips}{0.010}{}{1}
\resultdef{mvheld/syntheagle4s_C_mvheld_RGBonly_3cam}{mask_lpips}{0.088}{}{1}
\resultdef{mvheld/syntheagle4s_C_mvheld_RGBonly_3cam}{mask_psnr}{18.95}{}{1}
\resultdef{mvheld/syntheagle4s_C_mvheld_RGBonly_3cam}{mask_ssim}{0.754}{}{1}
\resultdef{mvheld/syntheagle4s_C_mvheld_RGBonly_3cam}{mid_lpips}{0.011}{}{1}
\resultdef{mvheld/syntheagle4s_C_mvheld_RGBonly_3cam}{mid_mask_lpips}{0.103}{}{1}
\resultdef{mvheld/syntheagle4s_C_mvheld_RGBonly_3cam}{mid_mask_psnr}{17.70}{}{1}
\resultdef{mvheld/syntheagle4s_C_mvheld_RGBonly_3cam}{mid_mask_ssim}{0.698}{}{1}
\resultdef{mvheld/syntheagle4s_C_mvheld_RGBonly_3cam}{mid_psnr}{30.80}{}{1}
\resultdef{mvheld/syntheagle4s_C_mvheld_RGBonly_3cam}{mid_ssim}{0.985}{}{1}
\resultdef{mvheld/syntheagle4s_C_mvheld_RGBonly_3cam}{n_dynamic}{15290}{}{1}
\resultdef{mvheld/syntheagle4s_C_mvheld_RGBonly_3cam}{n_static}{362021}{}{1}
\resultdef{mvheld/syntheagle4s_C_mvheld_RGBonly_3cam}{psnr}{32.05}{}{1}
\resultdef{mvheld/syntheagle4s_C_mvheld_RGBonly_3cam}{ssim}{0.988}{}{1}
\resultdef{mvheld/syntheagle4s_C_mvheld_RGBonly_3cam}{train_minutes}{4}{}{1}
\resultdef{nasgfix/bird_C_nasgfix-RA}{iter_ms_p50}{261}{}{1}
\resultdef{nasgfix/bird_C_nasgfix-RA}{iter_ms_p95}{310}{}{1}
\resultdef{nasgfix/bird_C_nasgfix-RA}{lpips}{0.059}{}{1}
\resultdef{nasgfix/bird_C_nasgfix-RA}{mask_lpips}{0.124}{}{1}
\resultdef{nasgfix/bird_C_nasgfix-RA}{mask_psnr}{25.98}{}{1}
\resultdef{nasgfix/bird_C_nasgfix-RA}{mask_ssim}{0.741}{}{1}
\resultdef{nasgfix/bird_C_nasgfix-RA}{mid_lpips}{0.068}{}{1}
\resultdef{nasgfix/bird_C_nasgfix-RA}{mid_mask_lpips}{0.148}{}{1}
\resultdef{nasgfix/bird_C_nasgfix-RA}{mid_mask_psnr}{24.58}{}{1}
\resultdef{nasgfix/bird_C_nasgfix-RA}{mid_mask_ssim}{0.715}{}{1}
\resultdef{nasgfix/bird_C_nasgfix-RA}{mid_psnr}{31.61}{}{1}
\resultdef{nasgfix/bird_C_nasgfix-RA}{mid_ssim}{0.893}{}{1}
\resultdef{nasgfix/bird_C_nasgfix-RA}{n_dynamic}{47298}{}{1}
\resultdef{nasgfix/bird_C_nasgfix-RA}{n_static}{66986}{}{1}
\resultdef{nasgfix/bird_C_nasgfix-RA}{psnr}{32.69}{}{1}
\resultdef{nasgfix/bird_C_nasgfix-RA}{sensor_c_neg}{0.104}{}{1}
\resultdef{nasgfix/bird_C_nasgfix-RA}{sensor_c_pos}{0.102}{}{1}
\resultdef{nasgfix/bird_C_nasgfix-RA}{sensor_warp_max_dev}{0.253}{}{1}
\resultdef{nasgfix/bird_C_nasgfix-RA}{ssim}{0.897}{}{1}
\resultdef{nasgfix/bird_C_nasgfix-RA}{train_minutes}{114}{}{1}
\resultdef{nasgfix/bird_C_nasgfix-RB}{iter_ms_p50}{261}{}{1}
\resultdef{nasgfix/bird_C_nasgfix-RB}{iter_ms_p95}{306}{}{1}
\resultdef{nasgfix/bird_C_nasgfix-RB}{lpips}{0.059}{}{1}
\resultdef{nasgfix/bird_C_nasgfix-RB}{mask_lpips}{0.126}{}{1}
\resultdef{nasgfix/bird_C_nasgfix-RB}{mask_psnr}{25.84}{}{1}
\resultdef{nasgfix/bird_C_nasgfix-RB}{mask_ssim}{0.738}{}{1}
\resultdef{nasgfix/bird_C_nasgfix-RB}{mid_lpips}{0.069}{}{1}
\resultdef{nasgfix/bird_C_nasgfix-RB}{mid_mask_lpips}{0.153}{}{1}
\resultdef{nasgfix/bird_C_nasgfix-RB}{mid_mask_psnr}{24.34}{}{1}
\resultdef{nasgfix/bird_C_nasgfix-RB}{mid_mask_ssim}{0.713}{}{1}
\resultdef{nasgfix/bird_C_nasgfix-RB}{mid_psnr}{31.50}{}{1}
\resultdef{nasgfix/bird_C_nasgfix-RB}{mid_ssim}{0.892}{}{1}
\resultdef{nasgfix/bird_C_nasgfix-RB}{n_dynamic}{59921}{}{1}
\resultdef{nasgfix/bird_C_nasgfix-RB}{n_static}{71353}{}{1}
\resultdef{nasgfix/bird_C_nasgfix-RB}{psnr}{32.61}{}{1}
\resultdef{nasgfix/bird_C_nasgfix-RB}{sensor_c_neg}{0.104}{}{1}
\resultdef{nasgfix/bird_C_nasgfix-RB}{sensor_c_pos}{0.102}{}{1}
\resultdef{nasgfix/bird_C_nasgfix-RB}{sensor_warp_max_dev}{0.253}{}{1}
\resultdef{nasgfix/bird_C_nasgfix-RB}{ssim}{0.897}{}{1}
\resultdef{nasgfix/bird_C_nasgfix-RB}{train_minutes}{114}{}{1}
\resultdef{nasgfix/excavator_C_nasgfix-RA}{iter_ms_p50}{325}{}{1}
\resultdef{nasgfix/excavator_C_nasgfix-RA}{iter_ms_p95}{373}{}{1}
\resultdef{nasgfix/excavator_C_nasgfix-RA}{lpips}{0.074}{}{1}
\resultdef{nasgfix/excavator_C_nasgfix-RA}{mask_lpips}{0.102}{}{1}
\resultdef{nasgfix/excavator_C_nasgfix-RA}{mask_psnr}{26.91}{}{1}
\resultdef{nasgfix/excavator_C_nasgfix-RA}{mask_ssim}{0.810}{}{1}
\resultdef{nasgfix/excavator_C_nasgfix-RA}{mid_lpips}{0.087}{}{1}
\resultdef{nasgfix/excavator_C_nasgfix-RA}{mid_mask_lpips}{0.123}{}{1}
\resultdef{nasgfix/excavator_C_nasgfix-RA}{mid_mask_psnr}{25.64}{}{1}
\resultdef{nasgfix/excavator_C_nasgfix-RA}{mid_mask_ssim}{0.789}{}{1}
\resultdef{nasgfix/excavator_C_nasgfix-RA}{mid_psnr}{30.84}{}{1}
\resultdef{nasgfix/excavator_C_nasgfix-RA}{mid_ssim}{0.911}{}{1}
\resultdef{nasgfix/excavator_C_nasgfix-RA}{n_dynamic}{42183}{}{1}
\resultdef{nasgfix/excavator_C_nasgfix-RA}{n_static}{45933}{}{1}
\resultdef{nasgfix/excavator_C_nasgfix-RA}{psnr}{32.03}{}{1}
\resultdef{nasgfix/excavator_C_nasgfix-RA}{sensor_c_neg}{0.129}{}{1}
\resultdef{nasgfix/excavator_C_nasgfix-RA}{sensor_c_pos}{0.125}{}{1}
\resultdef{nasgfix/excavator_C_nasgfix-RA}{sensor_warp_max_dev}{0.252}{}{1}
\resultdef{nasgfix/excavator_C_nasgfix-RA}{ssim}{0.918}{}{1}
\resultdef{nasgfix/excavator_C_nasgfix-RA}{train_minutes}{140}{}{1}
\resultdef{nasgfix/excavator_C_nasgfix-RB}{iter_ms_p50}{315}{}{1}
\resultdef{nasgfix/excavator_C_nasgfix-RB}{iter_ms_p95}{361}{}{1}
\resultdef{nasgfix/excavator_C_nasgfix-RB}{lpips}{0.074}{}{1}
\resultdef{nasgfix/excavator_C_nasgfix-RB}{mask_lpips}{0.103}{}{1}
\resultdef{nasgfix/excavator_C_nasgfix-RB}{mask_psnr}{26.93}{}{1}
\resultdef{nasgfix/excavator_C_nasgfix-RB}{mask_ssim}{0.810}{}{1}
\resultdef{nasgfix/excavator_C_nasgfix-RB}{mid_lpips}{0.086}{}{1}
\resultdef{nasgfix/excavator_C_nasgfix-RB}{mid_mask_lpips}{0.124}{}{1}
\resultdef{nasgfix/excavator_C_nasgfix-RB}{mid_mask_psnr}{25.51}{}{1}
\resultdef{nasgfix/excavator_C_nasgfix-RB}{mid_mask_ssim}{0.786}{}{1}
\resultdef{nasgfix/excavator_C_nasgfix-RB}{mid_psnr}{30.76}{}{1}
\resultdef{nasgfix/excavator_C_nasgfix-RB}{mid_ssim}{0.912}{}{1}
\resultdef{nasgfix/excavator_C_nasgfix-RB}{n_dynamic}{31220}{}{1}
\resultdef{nasgfix/excavator_C_nasgfix-RB}{n_static}{55180}{}{1}
\resultdef{nasgfix/excavator_C_nasgfix-RB}{psnr}{31.99}{}{1}
\resultdef{nasgfix/excavator_C_nasgfix-RB}{sensor_c_neg}{0.129}{}{1}
\resultdef{nasgfix/excavator_C_nasgfix-RB}{sensor_c_pos}{0.125}{}{1}
\resultdef{nasgfix/excavator_C_nasgfix-RB}{sensor_warp_max_dev}{0.250}{}{1}
\resultdef{nasgfix/excavator_C_nasgfix-RB}{ssim}{0.920}{}{1}
\resultdef{nasgfix/excavator_C_nasgfix-RB}{train_minutes}{136}{}{1}
\resultdef{nasgfix/jeep_posefix_C_nasgfix-RA}{iter_ms_p50}{265}{}{1}
\resultdef{nasgfix/jeep_posefix_C_nasgfix-RA}{iter_ms_p95}{308}{}{1}
\resultdef{nasgfix/jeep_posefix_C_nasgfix-RA}{lpips}{0.049}{}{1}
\resultdef{nasgfix/jeep_posefix_C_nasgfix-RA}{mask_lpips}{0.097}{}{1}
\resultdef{nasgfix/jeep_posefix_C_nasgfix-RA}{mask_psnr}{25.88}{}{1}
\resultdef{nasgfix/jeep_posefix_C_nasgfix-RA}{mask_ssim}{0.745}{}{1}
\resultdef{nasgfix/jeep_posefix_C_nasgfix-RA}{mid_lpips}{0.053}{}{1}
\resultdef{nasgfix/jeep_posefix_C_nasgfix-RA}{mid_mask_lpips}{0.106}{}{1}
\resultdef{nasgfix/jeep_posefix_C_nasgfix-RA}{mid_mask_psnr}{25.35}{}{1}
\resultdef{nasgfix/jeep_posefix_C_nasgfix-RA}{mid_mask_ssim}{0.726}{}{1}
\resultdef{nasgfix/jeep_posefix_C_nasgfix-RA}{mid_psnr}{30.39}{}{1}
\resultdef{nasgfix/jeep_posefix_C_nasgfix-RA}{mid_ssim}{0.879}{}{1}
\resultdef{nasgfix/jeep_posefix_C_nasgfix-RA}{n_dynamic}{35377}{}{1}
\resultdef{nasgfix/jeep_posefix_C_nasgfix-RA}{n_static}{73358}{}{1}
\resultdef{nasgfix/jeep_posefix_C_nasgfix-RA}{psnr}{30.99}{}{1}
\resultdef{nasgfix/jeep_posefix_C_nasgfix-RA}{sensor_c_neg}{0.109}{}{1}
\resultdef{nasgfix/jeep_posefix_C_nasgfix-RA}{sensor_c_pos}{0.107}{}{1}
\resultdef{nasgfix/jeep_posefix_C_nasgfix-RA}{sensor_warp_max_dev}{0.258}{}{1}
\resultdef{nasgfix/jeep_posefix_C_nasgfix-RA}{ssim}{0.884}{}{1}
\resultdef{nasgfix/jeep_posefix_C_nasgfix-RA}{train_minutes}{116}{}{1}
\resultdef{nasgfix/jeep_posefix_C_nasgfix-RB}{iter_ms_p50}{263}{}{1}
\resultdef{nasgfix/jeep_posefix_C_nasgfix-RB}{iter_ms_p95}{308}{}{1}
\resultdef{nasgfix/jeep_posefix_C_nasgfix-RB}{lpips}{0.048}{}{1}
\resultdef{nasgfix/jeep_posefix_C_nasgfix-RB}{mask_lpips}{0.098}{}{1}
\resultdef{nasgfix/jeep_posefix_C_nasgfix-RB}{mask_psnr}{25.91}{}{1}
\resultdef{nasgfix/jeep_posefix_C_nasgfix-RB}{mask_ssim}{0.745}{}{1}
\resultdef{nasgfix/jeep_posefix_C_nasgfix-RB}{mid_lpips}{0.052}{}{1}
\resultdef{nasgfix/jeep_posefix_C_nasgfix-RB}{mid_mask_lpips}{0.106}{}{1}
\resultdef{nasgfix/jeep_posefix_C_nasgfix-RB}{mid_mask_psnr}{25.42}{}{1}
\resultdef{nasgfix/jeep_posefix_C_nasgfix-RB}{mid_mask_ssim}{0.727}{}{1}
\resultdef{nasgfix/jeep_posefix_C_nasgfix-RB}{mid_psnr}{30.49}{}{1}
\resultdef{nasgfix/jeep_posefix_C_nasgfix-RB}{mid_ssim}{0.879}{}{1}
\resultdef{nasgfix/jeep_posefix_C_nasgfix-RB}{n_dynamic}{31477}{}{1}
\resultdef{nasgfix/jeep_posefix_C_nasgfix-RB}{n_static}{76357}{}{1}
\resultdef{nasgfix/jeep_posefix_C_nasgfix-RB}{psnr}{31.06}{}{1}
\resultdef{nasgfix/jeep_posefix_C_nasgfix-RB}{sensor_c_neg}{0.109}{}{1}
\resultdef{nasgfix/jeep_posefix_C_nasgfix-RB}{sensor_c_pos}{0.107}{}{1}
\resultdef{nasgfix/jeep_posefix_C_nasgfix-RB}{sensor_warp_max_dev}{0.258}{}{1}
\resultdef{nasgfix/jeep_posefix_C_nasgfix-RB}{ssim}{0.885}{}{1}
\resultdef{nasgfix/jeep_posefix_C_nasgfix-RB}{train_minutes}{115}{}{1}
\resultdef{nasgfix/sunflower_C_nasgfix-DS}{iter_ms_p50}{578}{}{1}
\resultdef{nasgfix/sunflower_C_nasgfix-DS}{iter_ms_p95}{906}{}{1}
\resultdef{nasgfix/sunflower_C_nasgfix-DS}{lpips}{0.044}{}{1}
\resultdef{nasgfix/sunflower_C_nasgfix-DS}{mask_lpips}{0.068}{}{1}
\resultdef{nasgfix/sunflower_C_nasgfix-DS}{mask_psnr}{24.65}{}{1}
\resultdef{nasgfix/sunflower_C_nasgfix-DS}{mask_ssim}{0.782}{}{1}
\resultdef{nasgfix/sunflower_C_nasgfix-DS}{mid_lpips}{0.051}{}{1}
\resultdef{nasgfix/sunflower_C_nasgfix-DS}{mid_mask_lpips}{0.086}{}{1}
\resultdef{nasgfix/sunflower_C_nasgfix-DS}{mid_mask_psnr}{23.15}{}{1}
\resultdef{nasgfix/sunflower_C_nasgfix-DS}{mid_mask_ssim}{0.758}{}{1}
\resultdef{nasgfix/sunflower_C_nasgfix-DS}{mid_psnr}{29.77}{}{1}
\resultdef{nasgfix/sunflower_C_nasgfix-DS}{mid_ssim}{0.892}{}{1}
\resultdef{nasgfix/sunflower_C_nasgfix-DS}{n_dynamic}{13324}{}{1}
\resultdef{nasgfix/sunflower_C_nasgfix-DS}{n_static}{115631}{}{1}
\resultdef{nasgfix/sunflower_C_nasgfix-DS}{psnr}{30.57}{}{1}
\resultdef{nasgfix/sunflower_C_nasgfix-DS}{sensor_c_neg}{0.115}{}{1}
\resultdef{nasgfix/sunflower_C_nasgfix-DS}{sensor_c_pos}{0.115}{}{1}
\resultdef{nasgfix/sunflower_C_nasgfix-DS}{sensor_warp_max_dev}{0.240}{}{1}
\resultdef{nasgfix/sunflower_C_nasgfix-DS}{ssim}{0.896}{}{1}
\resultdef{nasgfix/sunflower_C_nasgfix-DS}{train_minutes}{266}{}{1}
\resultdef{nasgfix/sunflower_C_nasgfix-RA}{iter_ms_p50}{291}{}{1}
\resultdef{nasgfix/sunflower_C_nasgfix-RA}{iter_ms_p95}{335}{}{1}
\resultdef{nasgfix/sunflower_C_nasgfix-RA}{lpips}{0.051}{}{1}
\resultdef{nasgfix/sunflower_C_nasgfix-RA}{mask_lpips}{0.088}{}{1}
\resultdef{nasgfix/sunflower_C_nasgfix-RA}{mask_psnr}{23.60}{}{1}
\resultdef{nasgfix/sunflower_C_nasgfix-RA}{mask_ssim}{0.768}{}{1}
\resultdef{nasgfix/sunflower_C_nasgfix-RA}{mid_lpips}{0.059}{}{1}
\resultdef{nasgfix/sunflower_C_nasgfix-RA}{mid_mask_lpips}{0.110}{}{1}
\resultdef{nasgfix/sunflower_C_nasgfix-RA}{mid_mask_psnr}{22.16}{}{1}
\resultdef{nasgfix/sunflower_C_nasgfix-RA}{mid_mask_ssim}{0.745}{}{1}
\resultdef{nasgfix/sunflower_C_nasgfix-RA}{mid_psnr}{29.23}{}{1}
\resultdef{nasgfix/sunflower_C_nasgfix-RA}{mid_ssim}{0.891}{}{1}
\resultdef{nasgfix/sunflower_C_nasgfix-RA}{n_dynamic}{10816}{}{1}
\resultdef{nasgfix/sunflower_C_nasgfix-RA}{n_static}{126496}{}{1}
\resultdef{nasgfix/sunflower_C_nasgfix-RA}{psnr}{30.03}{}{1}
\resultdef{nasgfix/sunflower_C_nasgfix-RA}{sensor_c_neg}{0.115}{}{1}
\resultdef{nasgfix/sunflower_C_nasgfix-RA}{sensor_c_pos}{0.115}{}{1}
\resultdef{nasgfix/sunflower_C_nasgfix-RA}{sensor_warp_max_dev}{0.240}{}{1}
\resultdef{nasgfix/sunflower_C_nasgfix-RA}{ssim}{0.894}{}{1}
\resultdef{nasgfix/sunflower_C_nasgfix-RA}{train_minutes}{126}{}{1}
\resultdef{nasgfix/sunflower_C_nasgfix-RB}{iter_ms_p50}{288}{}{1}
\resultdef{nasgfix/sunflower_C_nasgfix-RB}{iter_ms_p95}{338}{}{1}
\resultdef{nasgfix/sunflower_C_nasgfix-RB}{lpips}{0.054}{}{1}
\resultdef{nasgfix/sunflower_C_nasgfix-RB}{mask_lpips}{0.093}{}{1}
\resultdef{nasgfix/sunflower_C_nasgfix-RB}{mask_psnr}{23.54}{}{1}
\resultdef{nasgfix/sunflower_C_nasgfix-RB}{mask_ssim}{0.770}{}{1}
\resultdef{nasgfix/sunflower_C_nasgfix-RB}{mid_lpips}{0.062}{}{1}
\resultdef{nasgfix/sunflower_C_nasgfix-RB}{mid_mask_lpips}{0.116}{}{1}
\resultdef{nasgfix/sunflower_C_nasgfix-RB}{mid_mask_psnr}{22.12}{}{1}
\resultdef{nasgfix/sunflower_C_nasgfix-RB}{mid_mask_ssim}{0.747}{}{1}
\resultdef{nasgfix/sunflower_C_nasgfix-RB}{mid_psnr}{29.17}{}{1}
\resultdef{nasgfix/sunflower_C_nasgfix-RB}{mid_ssim}{0.891}{}{1}
\resultdef{nasgfix/sunflower_C_nasgfix-RB}{n_dynamic}{11274}{}{1}
\resultdef{nasgfix/sunflower_C_nasgfix-RB}{n_static}{123048}{}{1}
\resultdef{nasgfix/sunflower_C_nasgfix-RB}{psnr}{29.99}{}{1}
\resultdef{nasgfix/sunflower_C_nasgfix-RB}{sensor_c_neg}{0.115}{}{1}
\resultdef{nasgfix/sunflower_C_nasgfix-RB}{sensor_c_pos}{0.114}{}{1}
\resultdef{nasgfix/sunflower_C_nasgfix-RB}{sensor_warp_max_dev}{0.240}{}{1}
\resultdef{nasgfix/sunflower_C_nasgfix-RB}{ssim}{0.894}{}{1}
\resultdef{nasgfix/sunflower_C_nasgfix-RB}{train_minutes}{126}{}{1}
\resultdef{opaq/bird_C_route-U2ctrl_opaq_curricR10}{iter_ms_p50}{52}{}{1}
\resultdef{opaq/bird_C_route-U2ctrl_opaq_curricR10}{iter_ms_p95}{104}{}{1}
\resultdef{opaq/bird_C_route-U2ctrl_opaq_curricR10}{lpips}{0.063}{}{1}
\resultdef{opaq/bird_C_route-U2ctrl_opaq_curricR10}{mask_lpips}{0.141}{}{1}
\resultdef{opaq/bird_C_route-U2ctrl_opaq_curricR10}{mask_psnr}{24.79}{}{1}
\resultdef{opaq/bird_C_route-U2ctrl_opaq_curricR10}{mask_ssim}{0.731}{}{1}
\resultdef{opaq/bird_C_route-U2ctrl_opaq_curricR10}{mid_lpips}{0.074}{}{1}
\resultdef{opaq/bird_C_route-U2ctrl_opaq_curricR10}{mid_mask_lpips}{0.174}{}{1}
\resultdef{opaq/bird_C_route-U2ctrl_opaq_curricR10}{mid_mask_psnr}{23.36}{}{1}
\resultdef{opaq/bird_C_route-U2ctrl_opaq_curricR10}{mid_mask_ssim}{0.711}{}{1}
\resultdef{opaq/bird_C_route-U2ctrl_opaq_curricR10}{mid_psnr}{30.54}{}{1}
\resultdef{opaq/bird_C_route-U2ctrl_opaq_curricR10}{mid_ssim}{0.890}{}{1}
\resultdef{opaq/bird_C_route-U2ctrl_opaq_curricR10}{n_dynamic}{41641}{}{1}
\resultdef{opaq/bird_C_route-U2ctrl_opaq_curricR10}{n_static}{92571}{}{1}
\resultdef{opaq/bird_C_route-U2ctrl_opaq_curricR10}{psnr}{31.71}{}{1}
\resultdef{opaq/bird_C_route-U2ctrl_opaq_curricR10}{ssim}{0.895}{}{1}
\resultdef{opaq/bird_C_route-U2ctrl_opaq_curricR10}{train_minutes}{25}{}{1}
\resultdef{opaq/bird_C_route-U2ctrl_opaq_lpips}{iter_ms_p50}{105}{}{1}
\resultdef{opaq/bird_C_route-U2ctrl_opaq_lpips}{iter_ms_p95}{187}{}{1}
\resultdef{opaq/bird_C_route-U2ctrl_opaq_lpips}{lpips}{0.050}{}{1}
\resultdef{opaq/bird_C_route-U2ctrl_opaq_lpips}{mask_lpips}{0.119}{}{1}
\resultdef{opaq/bird_C_route-U2ctrl_opaq_lpips}{mask_psnr}{25.86}{}{1}
\resultdef{opaq/bird_C_route-U2ctrl_opaq_lpips}{mask_ssim}{0.745}{}{1}
\resultdef{opaq/bird_C_route-U2ctrl_opaq_lpips}{mid_lpips}{0.060}{}{1}
\resultdef{opaq/bird_C_route-U2ctrl_opaq_lpips}{mid_mask_lpips}{0.146}{}{1}
\resultdef{opaq/bird_C_route-U2ctrl_opaq_lpips}{mid_mask_psnr}{24.53}{}{1}
\resultdef{opaq/bird_C_route-U2ctrl_opaq_lpips}{mid_mask_ssim}{0.724}{}{1}
\resultdef{opaq/bird_C_route-U2ctrl_opaq_lpips}{mid_psnr}{31.12}{}{1}
\resultdef{opaq/bird_C_route-U2ctrl_opaq_lpips}{mid_ssim}{0.889}{}{1}
\resultdef{opaq/bird_C_route-U2ctrl_opaq_lpips}{n_dynamic}{69632}{}{1}
\resultdef{opaq/bird_C_route-U2ctrl_opaq_lpips}{n_static}{127062}{}{1}
\resultdef{opaq/bird_C_route-U2ctrl_opaq_lpips}{psnr}{32.16}{}{1}
\resultdef{opaq/bird_C_route-U2ctrl_opaq_lpips}{ssim}{0.893}{}{1}
\resultdef{opaq/bird_C_route-U2ctrl_opaq_lpips}{train_minutes}{51}{}{1}
\resultdef{opaq/excavator_C_route-U2ctrl_opaq_curricR10}{iter_ms_p50}{57}{}{1}
\resultdef{opaq/excavator_C_route-U2ctrl_opaq_curricR10}{iter_ms_p95}{115}{}{1}
\resultdef{opaq/excavator_C_route-U2ctrl_opaq_curricR10}{lpips}{0.084}{}{1}
\resultdef{opaq/excavator_C_route-U2ctrl_opaq_curricR10}{mask_lpips}{0.117}{}{1}
\resultdef{opaq/excavator_C_route-U2ctrl_opaq_curricR10}{mask_psnr}{25.37}{}{1}
\resultdef{opaq/excavator_C_route-U2ctrl_opaq_curricR10}{mask_ssim}{0.771}{}{1}
\resultdef{opaq/excavator_C_route-U2ctrl_opaq_curricR10}{mid_lpips}{0.100}{}{1}
\resultdef{opaq/excavator_C_route-U2ctrl_opaq_curricR10}{mid_mask_lpips}{0.142}{}{1}
\resultdef{opaq/excavator_C_route-U2ctrl_opaq_curricR10}{mid_mask_psnr}{24.10}{}{1}
\resultdef{opaq/excavator_C_route-U2ctrl_opaq_curricR10}{mid_mask_ssim}{0.744}{}{1}
\resultdef{opaq/excavator_C_route-U2ctrl_opaq_curricR10}{mid_psnr}{29.31}{}{1}
\resultdef{opaq/excavator_C_route-U2ctrl_opaq_curricR10}{mid_ssim}{0.897}{}{1}
\resultdef{opaq/excavator_C_route-U2ctrl_opaq_curricR10}{n_dynamic}{38591}{}{1}
\resultdef{opaq/excavator_C_route-U2ctrl_opaq_curricR10}{n_static}{43429}{}{1}
\resultdef{opaq/excavator_C_route-U2ctrl_opaq_curricR10}{psnr}{30.49}{}{1}
\resultdef{opaq/excavator_C_route-U2ctrl_opaq_curricR10}{ssim}{0.906}{}{1}
\resultdef{opaq/excavator_C_route-U2ctrl_opaq_curricR10}{train_minutes}{29}{}{1}
\resultdef{opaq/excavator_C_route-U2ctrl_opaq_lpips}{iter_ms_p50}{111}{}{1}
\resultdef{opaq/excavator_C_route-U2ctrl_opaq_lpips}{iter_ms_p95}{209}{}{1}
\resultdef{opaq/excavator_C_route-U2ctrl_opaq_lpips}{lpips}{0.072}{}{1}
\resultdef{opaq/excavator_C_route-U2ctrl_opaq_lpips}{mask_lpips}{0.110}{}{1}
\resultdef{opaq/excavator_C_route-U2ctrl_opaq_lpips}{mask_psnr}{26.51}{}{1}
\resultdef{opaq/excavator_C_route-U2ctrl_opaq_lpips}{mask_ssim}{0.795}{}{1}
\resultdef{opaq/excavator_C_route-U2ctrl_opaq_lpips}{mid_lpips}{0.087}{}{1}
\resultdef{opaq/excavator_C_route-U2ctrl_opaq_lpips}{mid_mask_lpips}{0.136}{}{1}
\resultdef{opaq/excavator_C_route-U2ctrl_opaq_lpips}{mid_mask_psnr}{25.29}{}{1}
\resultdef{opaq/excavator_C_route-U2ctrl_opaq_lpips}{mid_mask_ssim}{0.771}{}{1}
\resultdef{opaq/excavator_C_route-U2ctrl_opaq_lpips}{mid_psnr}{30.30}{}{1}
\resultdef{opaq/excavator_C_route-U2ctrl_opaq_lpips}{mid_ssim}{0.903}{}{1}
\resultdef{opaq/excavator_C_route-U2ctrl_opaq_lpips}{n_dynamic}{50417}{}{1}
\resultdef{opaq/excavator_C_route-U2ctrl_opaq_lpips}{n_static}{65769}{}{1}
\resultdef{opaq/excavator_C_route-U2ctrl_opaq_lpips}{psnr}{31.36}{}{1}
\resultdef{opaq/excavator_C_route-U2ctrl_opaq_lpips}{ssim}{0.911}{}{1}
\resultdef{opaq/excavator_C_route-U2ctrl_opaq_lpips}{train_minutes}{56}{}{1}
\resultdef{opaq/jeep_posefix_C_route-U2ctrl_opaq_curricR10}{iter_ms_p50}{50}{}{1}
\resultdef{opaq/jeep_posefix_C_route-U2ctrl_opaq_curricR10}{iter_ms_p95}{103}{}{1}
\resultdef{opaq/jeep_posefix_C_route-U2ctrl_opaq_curricR10}{lpips}{0.055}{}{1}
\resultdef{opaq/jeep_posefix_C_route-U2ctrl_opaq_curricR10}{mask_lpips}{0.115}{}{1}
\resultdef{opaq/jeep_posefix_C_route-U2ctrl_opaq_curricR10}{mask_psnr}{24.67}{}{1}
\resultdef{opaq/jeep_posefix_C_route-U2ctrl_opaq_curricR10}{mask_ssim}{0.706}{}{1}
\resultdef{opaq/jeep_posefix_C_route-U2ctrl_opaq_curricR10}{mid_lpips}{0.063}{}{1}
\resultdef{opaq/jeep_posefix_C_route-U2ctrl_opaq_curricR10}{mid_mask_lpips}{0.136}{}{1}
\resultdef{opaq/jeep_posefix_C_route-U2ctrl_opaq_curricR10}{mid_mask_psnr}{23.76}{}{1}
\resultdef{opaq/jeep_posefix_C_route-U2ctrl_opaq_curricR10}{mid_mask_ssim}{0.672}{}{1}
\resultdef{opaq/jeep_posefix_C_route-U2ctrl_opaq_curricR10}{mid_psnr}{29.14}{}{1}
\resultdef{opaq/jeep_posefix_C_route-U2ctrl_opaq_curricR10}{mid_ssim}{0.868}{}{1}
\resultdef{opaq/jeep_posefix_C_route-U2ctrl_opaq_curricR10}{n_dynamic}{27651}{}{1}
\resultdef{opaq/jeep_posefix_C_route-U2ctrl_opaq_curricR10}{n_static}{69148}{}{1}
\resultdef{opaq/jeep_posefix_C_route-U2ctrl_opaq_curricR10}{psnr}{30.06}{}{1}
\resultdef{opaq/jeep_posefix_C_route-U2ctrl_opaq_curricR10}{ssim}{0.876}{}{1}
\resultdef{opaq/jeep_posefix_C_route-U2ctrl_opaq_curricR10}{train_minutes}{24}{}{1}
\resultdef{opaq/jeep_posefix_C_route-U2ctrl_opaq_lpips}{iter_ms_p50}{106}{}{1}
\resultdef{opaq/jeep_posefix_C_route-U2ctrl_opaq_lpips}{iter_ms_p95}{188}{}{1}
\resultdef{opaq/jeep_posefix_C_route-U2ctrl_opaq_lpips}{lpips}{0.038}{}{1}
\resultdef{opaq/jeep_posefix_C_route-U2ctrl_opaq_lpips}{mask_lpips}{0.108}{}{1}
\resultdef{opaq/jeep_posefix_C_route-U2ctrl_opaq_lpips}{mask_psnr}{25.40}{}{1}
\resultdef{opaq/jeep_posefix_C_route-U2ctrl_opaq_lpips}{mask_ssim}{0.727}{}{1}
\resultdef{opaq/jeep_posefix_C_route-U2ctrl_opaq_lpips}{mid_lpips}{0.044}{}{1}
\resultdef{opaq/jeep_posefix_C_route-U2ctrl_opaq_lpips}{mid_mask_lpips}{0.123}{}{1}
\resultdef{opaq/jeep_posefix_C_route-U2ctrl_opaq_lpips}{mid_mask_psnr}{24.73}{}{1}
\resultdef{opaq/jeep_posefix_C_route-U2ctrl_opaq_lpips}{mid_mask_ssim}{0.705}{}{1}
\resultdef{opaq/jeep_posefix_C_route-U2ctrl_opaq_lpips}{mid_psnr}{29.83}{}{1}
\resultdef{opaq/jeep_posefix_C_route-U2ctrl_opaq_lpips}{mid_ssim}{0.870}{}{1}
\resultdef{opaq/jeep_posefix_C_route-U2ctrl_opaq_lpips}{n_dynamic}{40495}{}{1}
\resultdef{opaq/jeep_posefix_C_route-U2ctrl_opaq_lpips}{n_static}{101506}{}{1}
\resultdef{opaq/jeep_posefix_C_route-U2ctrl_opaq_lpips}{psnr}{30.54}{}{1}
\resultdef{opaq/jeep_posefix_C_route-U2ctrl_opaq_lpips}{ssim}{0.877}{}{1}
\resultdef{opaq/jeep_posefix_C_route-U2ctrl_opaq_lpips}{train_minutes}{52}{}{1}
\resultdef{opaq/syntheagle4s_C_opaq_alphabin_3cam}{iter_ms_p50}{89}{}{1}
\resultdef{opaq/syntheagle4s_C_opaq_alphabin_3cam}{iter_ms_p95}{169}{}{1}
\resultdef{opaq/syntheagle4s_C_opaq_alphabin_3cam}{lpips}{0.018}{}{1}
\resultdef{opaq/syntheagle4s_C_opaq_alphabin_3cam}{mask_lpips}{0.167}{}{1}
\resultdef{opaq/syntheagle4s_C_opaq_alphabin_3cam}{mask_psnr}{20.66}{}{1}
\resultdef{opaq/syntheagle4s_C_opaq_alphabin_3cam}{mask_ssim}{0.795}{}{1}
\resultdef{opaq/syntheagle4s_C_opaq_alphabin_3cam}{mid_lpips}{0.019}{}{1}
\resultdef{opaq/syntheagle4s_C_opaq_alphabin_3cam}{mid_mask_lpips}{0.173}{}{1}
\resultdef{opaq/syntheagle4s_C_opaq_alphabin_3cam}{mid_mask_psnr}{20.04}{}{1}
\resultdef{opaq/syntheagle4s_C_opaq_alphabin_3cam}{mid_mask_ssim}{0.768}{}{1}
\resultdef{opaq/syntheagle4s_C_opaq_alphabin_3cam}{mid_psnr}{33.12}{}{1}
\resultdef{opaq/syntheagle4s_C_opaq_alphabin_3cam}{mid_ssim}{0.988}{}{1}
\resultdef{opaq/syntheagle4s_C_opaq_alphabin_3cam}{n_dynamic}{14662}{}{1}
\resultdef{opaq/syntheagle4s_C_opaq_alphabin_3cam}{n_static}{383378}{}{1}
\resultdef{opaq/syntheagle4s_C_opaq_alphabin_3cam}{psnr}{33.74}{}{1}
\resultdef{opaq/syntheagle4s_C_opaq_alphabin_3cam}{ssim}{0.990}{}{1}
\resultdef{opaq/syntheagle4s_C_opaq_alphabin_3cam}{train_minutes}{45}{}{1}
\resultdef{opaq/syntheagle4s_C_opaq_curricR10_3cam}{iter_ms_p50}{79}{}{1}
\resultdef{opaq/syntheagle4s_C_opaq_curricR10_3cam}{iter_ms_p95}{152}{}{1}
\resultdef{opaq/syntheagle4s_C_opaq_curricR10_3cam}{lpips}{0.011}{}{1}
\resultdef{opaq/syntheagle4s_C_opaq_curricR10_3cam}{mask_lpips}{0.100}{}{1}
\resultdef{opaq/syntheagle4s_C_opaq_curricR10_3cam}{mask_psnr}{21.01}{}{1}
\resultdef{opaq/syntheagle4s_C_opaq_curricR10_3cam}{mask_ssim}{0.816}{}{1}
\resultdef{opaq/syntheagle4s_C_opaq_curricR10_3cam}{mid_lpips}{0.013}{}{1}
\resultdef{opaq/syntheagle4s_C_opaq_curricR10_3cam}{mid_mask_lpips}{0.113}{}{1}
\resultdef{opaq/syntheagle4s_C_opaq_curricR10_3cam}{mid_mask_psnr}{19.70}{}{1}
\resultdef{opaq/syntheagle4s_C_opaq_curricR10_3cam}{mid_mask_ssim}{0.769}{}{1}
\resultdef{opaq/syntheagle4s_C_opaq_curricR10_3cam}{mid_psnr}{32.79}{}{1}
\resultdef{opaq/syntheagle4s_C_opaq_curricR10_3cam}{mid_ssim}{0.989}{}{1}
\resultdef{opaq/syntheagle4s_C_opaq_curricR10_3cam}{n_dynamic}{15447}{}{1}
\resultdef{opaq/syntheagle4s_C_opaq_curricR10_3cam}{n_static}{373719}{}{1}
\resultdef{opaq/syntheagle4s_C_opaq_curricR10_3cam}{psnr}{34.10}{}{1}
\resultdef{opaq/syntheagle4s_C_opaq_curricR10_3cam}{ssim}{0.991}{}{1}
\resultdef{opaq/syntheagle4s_C_opaq_curricR10_3cam}{train_minutes}{37}{}{1}
\resultdef{opaq/syntheagle4s_C_opaq_edge_3cam}{iter_ms_p50}{129}{}{1}
\resultdef{opaq/syntheagle4s_C_opaq_edge_3cam}{iter_ms_p95}{211}{}{1}
\resultdef{opaq/syntheagle4s_C_opaq_edge_3cam}{lpips}{0.047}{}{1}
\resultdef{opaq/syntheagle4s_C_opaq_edge_3cam}{mask_lpips}{0.409}{}{1}
\resultdef{opaq/syntheagle4s_C_opaq_edge_3cam}{mask_psnr}{17.17}{}{1}
\resultdef{opaq/syntheagle4s_C_opaq_edge_3cam}{mask_ssim}{0.437}{}{1}
\resultdef{opaq/syntheagle4s_C_opaq_edge_3cam}{mid_lpips}{0.047}{}{1}
\resultdef{opaq/syntheagle4s_C_opaq_edge_3cam}{mid_mask_lpips}{0.414}{}{1}
\resultdef{opaq/syntheagle4s_C_opaq_edge_3cam}{mid_mask_psnr}{17.10}{}{1}
\resultdef{opaq/syntheagle4s_C_opaq_edge_3cam}{mid_mask_ssim}{0.422}{}{1}
\resultdef{opaq/syntheagle4s_C_opaq_edge_3cam}{mid_psnr}{29.94}{}{1}
\resultdef{opaq/syntheagle4s_C_opaq_edge_3cam}{mid_ssim}{0.967}{}{1}
\resultdef{opaq/syntheagle4s_C_opaq_edge_3cam}{n_dynamic}{17099}{}{1}
\resultdef{opaq/syntheagle4s_C_opaq_edge_3cam}{n_static}{387909}{}{1}
\resultdef{opaq/syntheagle4s_C_opaq_edge_3cam}{psnr}{30.02}{}{1}
\resultdef{opaq/syntheagle4s_C_opaq_edge_3cam}{ssim}{0.968}{}{1}
\resultdef{opaq/syntheagle4s_C_opaq_edge_3cam}{train_minutes}{61}{}{1}
\resultdef{opaq/syntheagle4s_C_opaq_lpips_3cam}{iter_ms_p50}{103}{}{1}
\resultdef{opaq/syntheagle4s_C_opaq_lpips_3cam}{iter_ms_p95}{156}{}{1}
\resultdef{opaq/syntheagle4s_C_opaq_lpips_3cam}{lpips}{0.010}{}{1}
\resultdef{opaq/syntheagle4s_C_opaq_lpips_3cam}{mask_lpips}{0.111}{}{1}
\resultdef{opaq/syntheagle4s_C_opaq_lpips_3cam}{mask_psnr}{20.65}{}{1}
\resultdef{opaq/syntheagle4s_C_opaq_lpips_3cam}{mask_ssim}{0.795}{}{1}
\resultdef{opaq/syntheagle4s_C_opaq_lpips_3cam}{mid_lpips}{0.012}{}{1}
\resultdef{opaq/syntheagle4s_C_opaq_lpips_3cam}{mid_mask_lpips}{0.121}{}{1}
\resultdef{opaq/syntheagle4s_C_opaq_lpips_3cam}{mid_mask_psnr}{19.98}{}{1}
\resultdef{opaq/syntheagle4s_C_opaq_lpips_3cam}{mid_mask_ssim}{0.766}{}{1}
\resultdef{opaq/syntheagle4s_C_opaq_lpips_3cam}{mid_psnr}{33.06}{}{1}
\resultdef{opaq/syntheagle4s_C_opaq_lpips_3cam}{mid_ssim}{0.988}{}{1}
\resultdef{opaq/syntheagle4s_C_opaq_lpips_3cam}{n_dynamic}{20401}{}{1}
\resultdef{opaq/syntheagle4s_C_opaq_lpips_3cam}{n_static}{479451}{}{1}
\resultdef{opaq/syntheagle4s_C_opaq_lpips_3cam}{psnr}{33.72}{}{1}
\resultdef{opaq/syntheagle4s_C_opaq_lpips_3cam}{ssim}{0.990}{}{1}
\resultdef{opaq/syntheagle4s_C_opaq_lpips_3cam}{train_minutes}{46}{}{1}
\resultdef{opaq/syntheagle4s_C_opaq_opa1side_3cam}{iter_ms_p50}{85}{}{1}
\resultdef{opaq/syntheagle4s_C_opaq_opa1side_3cam}{iter_ms_p95}{168}{}{1}
\resultdef{opaq/syntheagle4s_C_opaq_opa1side_3cam}{lpips}{0.025}{}{1}
\resultdef{opaq/syntheagle4s_C_opaq_opa1side_3cam}{mask_lpips}{0.233}{}{1}
\resultdef{opaq/syntheagle4s_C_opaq_opa1side_3cam}{mask_psnr}{17.49}{}{1}
\resultdef{opaq/syntheagle4s_C_opaq_opa1side_3cam}{mask_ssim}{0.680}{}{1}
\resultdef{opaq/syntheagle4s_C_opaq_opa1side_3cam}{mid_lpips}{0.025}{}{1}
\resultdef{opaq/syntheagle4s_C_opaq_opa1side_3cam}{mid_mask_lpips}{0.234}{}{1}
\resultdef{opaq/syntheagle4s_C_opaq_opa1side_3cam}{mid_mask_psnr}{17.49}{}{1}
\resultdef{opaq/syntheagle4s_C_opaq_opa1side_3cam}{mid_mask_ssim}{0.680}{}{1}
\resultdef{opaq/syntheagle4s_C_opaq_opa1side_3cam}{mid_psnr}{30.58}{}{1}
\resultdef{opaq/syntheagle4s_C_opaq_opa1side_3cam}{mid_ssim}{0.984}{}{1}
\resultdef{opaq/syntheagle4s_C_opaq_opa1side_3cam}{n_dynamic}{6031}{}{1}
\resultdef{opaq/syntheagle4s_C_opaq_opa1side_3cam}{n_static}{391466}{}{1}
\resultdef{opaq/syntheagle4s_C_opaq_opa1side_3cam}{psnr}{30.58}{}{1}
\resultdef{opaq/syntheagle4s_C_opaq_opa1side_3cam}{ssim}{0.984}{}{1}
\resultdef{opaq/syntheagle4s_C_opaq_opa1side_3cam}{train_minutes}{42}{}{1}
\resultdef{opaq3/syntheagle4s_C_opaq3_eventpercep-r2_3cam}{iter_ms_p50}{169}{}{1}
\resultdef{opaq3/syntheagle4s_C_opaq3_eventpercep-r2_3cam}{iter_ms_p95}{347}{}{1}
\resultdef{opaq3/syntheagle4s_C_opaq3_eventpercep-r2_3cam}{lpips}{0.018}{}{1}
\resultdef{opaq3/syntheagle4s_C_opaq3_eventpercep-r2_3cam}{mask_lpips}{0.165}{}{1}
\resultdef{opaq3/syntheagle4s_C_opaq3_eventpercep-r2_3cam}{mask_psnr}{20.76}{}{1}
\resultdef{opaq3/syntheagle4s_C_opaq3_eventpercep-r2_3cam}{mask_ssim}{0.798}{}{1}
\resultdef{opaq3/syntheagle4s_C_opaq3_eventpercep-r2_3cam}{mid_lpips}{0.018}{}{1}
\resultdef{opaq3/syntheagle4s_C_opaq3_eventpercep-r2_3cam}{mid_mask_lpips}{0.170}{}{1}
\resultdef{opaq3/syntheagle4s_C_opaq3_eventpercep-r2_3cam}{mid_mask_psnr}{20.12}{}{1}
\resultdef{opaq3/syntheagle4s_C_opaq3_eventpercep-r2_3cam}{mid_mask_ssim}{0.771}{}{1}
\resultdef{opaq3/syntheagle4s_C_opaq3_eventpercep-r2_3cam}{mid_psnr}{33.20}{}{1}
\resultdef{opaq3/syntheagle4s_C_opaq3_eventpercep-r2_3cam}{mid_ssim}{0.989}{}{1}
\resultdef{opaq3/syntheagle4s_C_opaq3_eventpercep-r2_3cam}{n_dynamic}{16504}{}{1}
\resultdef{opaq3/syntheagle4s_C_opaq3_eventpercep-r2_3cam}{n_static}{385359}{}{1}
\resultdef{opaq3/syntheagle4s_C_opaq3_eventpercep-r2_3cam}{psnr}{33.83}{}{1}
\resultdef{opaq3/syntheagle4s_C_opaq3_eventpercep-r2_3cam}{ssim}{0.990}{}{1}
\resultdef{opaq3/syntheagle4s_C_opaq3_eventpercep-r2_3cam}{train_minutes}{83}{}{1}
\resultdef{opaq3/syntheagle4s_C_opaq3_eventvis_3cam}{iter_ms_p50}{102}{}{1}
\resultdef{opaq3/syntheagle4s_C_opaq3_eventvis_3cam}{iter_ms_p95}{174}{}{1}
\resultdef{opaq3/syntheagle4s_C_opaq3_eventvis_3cam}{lpips}{0.017}{}{1}
\resultdef{opaq3/syntheagle4s_C_opaq3_eventvis_3cam}{mask_lpips}{0.160}{}{1}
\resultdef{opaq3/syntheagle4s_C_opaq3_eventvis_3cam}{mask_psnr}{20.49}{}{1}
\resultdef{opaq3/syntheagle4s_C_opaq3_eventvis_3cam}{mask_ssim}{0.794}{}{1}
\resultdef{opaq3/syntheagle4s_C_opaq3_eventvis_3cam}{mid_lpips}{0.018}{}{1}
\resultdef{opaq3/syntheagle4s_C_opaq3_eventvis_3cam}{mid_mask_lpips}{0.166}{}{1}
\resultdef{opaq3/syntheagle4s_C_opaq3_eventvis_3cam}{mid_mask_psnr}{19.71}{}{1}
\resultdef{opaq3/syntheagle4s_C_opaq3_eventvis_3cam}{mid_mask_ssim}{0.762}{}{1}
\resultdef{opaq3/syntheagle4s_C_opaq3_eventvis_3cam}{mid_psnr}{32.79}{}{1}
\resultdef{opaq3/syntheagle4s_C_opaq3_eventvis_3cam}{mid_ssim}{0.988}{}{1}
\resultdef{opaq3/syntheagle4s_C_opaq3_eventvis_3cam}{n_dynamic}{12447}{}{1}
\resultdef{opaq3/syntheagle4s_C_opaq3_eventvis_3cam}{n_static}{383566}{}{1}
\resultdef{opaq3/syntheagle4s_C_opaq3_eventvis_3cam}{psnr}{33.57}{}{1}
\resultdef{opaq3/syntheagle4s_C_opaq3_eventvis_3cam}{ssim}{0.990}{}{1}
\resultdef{opaq3/syntheagle4s_C_opaq3_eventvis_3cam}{train_minutes}{48}{}{1}
\resultdef{opaq3/syntheagle4s_C_opaq3_frequency_3cam}{iter_ms_p50}{97}{}{1}
\resultdef{opaq3/syntheagle4s_C_opaq3_frequency_3cam}{iter_ms_p95}{188}{}{1}
\resultdef{opaq3/syntheagle4s_C_opaq3_frequency_3cam}{lpips}{0.018}{}{1}
\resultdef{opaq3/syntheagle4s_C_opaq3_frequency_3cam}{mask_lpips}{0.161}{}{1}
\resultdef{opaq3/syntheagle4s_C_opaq3_frequency_3cam}{mask_psnr}{20.77}{}{1}
\resultdef{opaq3/syntheagle4s_C_opaq3_frequency_3cam}{mask_ssim}{0.798}{}{1}
\resultdef{opaq3/syntheagle4s_C_opaq3_frequency_3cam}{mid_lpips}{0.018}{}{1}
\resultdef{opaq3/syntheagle4s_C_opaq3_frequency_3cam}{mid_mask_lpips}{0.166}{}{1}
\resultdef{opaq3/syntheagle4s_C_opaq3_frequency_3cam}{mid_mask_psnr}{20.11}{}{1}
\resultdef{opaq3/syntheagle4s_C_opaq3_frequency_3cam}{mid_mask_ssim}{0.771}{}{1}
\resultdef{opaq3/syntheagle4s_C_opaq3_frequency_3cam}{mid_psnr}{33.19}{}{1}
\resultdef{opaq3/syntheagle4s_C_opaq3_frequency_3cam}{mid_ssim}{0.989}{}{1}
\resultdef{opaq3/syntheagle4s_C_opaq3_frequency_3cam}{n_dynamic}{17072}{}{1}
\resultdef{opaq3/syntheagle4s_C_opaq3_frequency_3cam}{n_static}{382677}{}{1}
\resultdef{opaq3/syntheagle4s_C_opaq3_frequency_3cam}{psnr}{33.85}{}{1}
\resultdef{opaq3/syntheagle4s_C_opaq3_frequency_3cam}{ssim}{0.990}{}{1}
\resultdef{opaq3/syntheagle4s_C_opaq3_frequency_3cam}{train_minutes}{48}{}{1}
\resultdef{opaq3/syntheagle4s_C_opaq3_rayexclusive_3cam}{iter_ms_p50}{102}{}{1}
\resultdef{opaq3/syntheagle4s_C_opaq3_rayexclusive_3cam}{iter_ms_p95}{170}{}{1}
\resultdef{opaq3/syntheagle4s_C_opaq3_rayexclusive_3cam}{lpips}{0.020}{}{1}
\resultdef{opaq3/syntheagle4s_C_opaq3_rayexclusive_3cam}{mask_lpips}{0.189}{}{1}
\resultdef{opaq3/syntheagle4s_C_opaq3_rayexclusive_3cam}{mask_psnr}{20.22}{}{1}
\resultdef{opaq3/syntheagle4s_C_opaq3_rayexclusive_3cam}{mask_ssim}{0.780}{}{1}
\resultdef{opaq3/syntheagle4s_C_opaq3_rayexclusive_3cam}{mid_lpips}{0.021}{}{1}
\resultdef{opaq3/syntheagle4s_C_opaq3_rayexclusive_3cam}{mid_mask_lpips}{0.192}{}{1}
\resultdef{opaq3/syntheagle4s_C_opaq3_rayexclusive_3cam}{mid_mask_psnr}{19.71}{}{1}
\resultdef{opaq3/syntheagle4s_C_opaq3_rayexclusive_3cam}{mid_mask_ssim}{0.757}{}{1}
\resultdef{opaq3/syntheagle4s_C_opaq3_rayexclusive_3cam}{mid_psnr}{32.79}{}{1}
\resultdef{opaq3/syntheagle4s_C_opaq3_rayexclusive_3cam}{mid_ssim}{0.988}{}{1}
\resultdef{opaq3/syntheagle4s_C_opaq3_rayexclusive_3cam}{n_dynamic}{11894}{}{1}
\resultdef{opaq3/syntheagle4s_C_opaq3_rayexclusive_3cam}{n_static}{353192}{}{1}
\resultdef{opaq3/syntheagle4s_C_opaq3_rayexclusive_3cam}{psnr}{33.30}{}{1}
\resultdef{opaq3/syntheagle4s_C_opaq3_rayexclusive_3cam}{ssim}{0.989}{}{1}
\resultdef{opaq3/syntheagle4s_C_opaq3_rayexclusive_3cam}{train_minutes}{48}{}{1}
\resultdef{opaq4/syntheagle4s_C_opaq4_annealGap_3cam}{iter_ms_p50}{92}{}{1}
\resultdef{opaq4/syntheagle4s_C_opaq4_annealGap_3cam}{iter_ms_p95}{155}{}{1}
\resultdef{opaq4/syntheagle4s_C_opaq4_annealGap_3cam}{lpips}{0.019}{}{1}
\resultdef{opaq4/syntheagle4s_C_opaq4_annealGap_3cam}{mask_lpips}{0.172}{}{1}
\resultdef{opaq4/syntheagle4s_C_opaq4_annealGap_3cam}{mask_psnr}{20.59}{}{1}
\resultdef{opaq4/syntheagle4s_C_opaq4_annealGap_3cam}{mask_ssim}{0.791}{}{1}
\resultdef{opaq4/syntheagle4s_C_opaq4_annealGap_3cam}{mid_lpips}{0.019}{}{1}
\resultdef{opaq4/syntheagle4s_C_opaq4_annealGap_3cam}{mid_mask_lpips}{0.178}{}{1}
\resultdef{opaq4/syntheagle4s_C_opaq4_annealGap_3cam}{mid_mask_psnr}{19.89}{}{1}
\resultdef{opaq4/syntheagle4s_C_opaq4_annealGap_3cam}{mid_mask_ssim}{0.761}{}{1}
\resultdef{opaq4/syntheagle4s_C_opaq4_annealGap_3cam}{mid_psnr}{32.97}{}{1}
\resultdef{opaq4/syntheagle4s_C_opaq4_annealGap_3cam}{mid_ssim}{0.988}{}{1}
\resultdef{opaq4/syntheagle4s_C_opaq4_annealGap_3cam}{n_dynamic}{16039}{}{1}
\resultdef{opaq4/syntheagle4s_C_opaq4_annealGap_3cam}{n_static}{385375}{}{1}
\resultdef{opaq4/syntheagle4s_C_opaq4_annealGap_3cam}{psnr}{33.67}{}{1}
\resultdef{opaq4/syntheagle4s_C_opaq4_annealGap_3cam}{ssim}{0.990}{}{1}
\resultdef{opaq4/syntheagle4s_C_opaq4_annealGap_3cam}{train_minutes}{44}{}{1}
\resultdef{opaq4/syntheagle4s_C_opaq4_bases128_3cam}{iter_ms_p50}{88}{}{1}
\resultdef{opaq4/syntheagle4s_C_opaq4_bases128_3cam}{iter_ms_p95}{160}{}{1}
\resultdef{opaq4/syntheagle4s_C_opaq4_bases128_3cam}{lpips}{0.019}{}{1}
\resultdef{opaq4/syntheagle4s_C_opaq4_bases128_3cam}{mask_lpips}{0.172}{}{1}
\resultdef{opaq4/syntheagle4s_C_opaq4_bases128_3cam}{mask_psnr}{20.69}{}{1}
\resultdef{opaq4/syntheagle4s_C_opaq4_bases128_3cam}{mask_ssim}{0.794}{}{1}
\resultdef{opaq4/syntheagle4s_C_opaq4_bases128_3cam}{mid_lpips}{0.019}{}{1}
\resultdef{opaq4/syntheagle4s_C_opaq4_bases128_3cam}{mid_mask_lpips}{0.177}{}{1}
\resultdef{opaq4/syntheagle4s_C_opaq4_bases128_3cam}{mid_mask_psnr}{20.06}{}{1}
\resultdef{opaq4/syntheagle4s_C_opaq4_bases128_3cam}{mid_mask_ssim}{0.767}{}{1}
\resultdef{opaq4/syntheagle4s_C_opaq4_bases128_3cam}{mid_psnr}{33.14}{}{1}
\resultdef{opaq4/syntheagle4s_C_opaq4_bases128_3cam}{mid_ssim}{0.988}{}{1}
\resultdef{opaq4/syntheagle4s_C_opaq4_bases128_3cam}{n_dynamic}{16885}{}{1}
\resultdef{opaq4/syntheagle4s_C_opaq4_bases128_3cam}{n_static}{381550}{}{1}
\resultdef{opaq4/syntheagle4s_C_opaq4_bases128_3cam}{psnr}{33.77}{}{1}
\resultdef{opaq4/syntheagle4s_C_opaq4_bases128_3cam}{ssim}{0.990}{}{1}
\resultdef{opaq4/syntheagle4s_C_opaq4_bases128_3cam}{train_minutes}{43}{}{1}
\resultdef{opaq4/syntheagle4s_C_opaq4_detachTL_3cam}{iter_ms_p50}{90}{}{1}
\resultdef{opaq4/syntheagle4s_C_opaq4_detachTL_3cam}{iter_ms_p95}{260}{}{1}
\resultdef{opaq4/syntheagle4s_C_opaq4_detachTL_3cam}{lpips}{0.019}{}{1}
\resultdef{opaq4/syntheagle4s_C_opaq4_detachTL_3cam}{mask_lpips}{0.175}{}{1}
\resultdef{opaq4/syntheagle4s_C_opaq4_detachTL_3cam}{mask_psnr}{20.63}{}{1}
\resultdef{opaq4/syntheagle4s_C_opaq4_detachTL_3cam}{mask_ssim}{0.792}{}{1}
\resultdef{opaq4/syntheagle4s_C_opaq4_detachTL_3cam}{mid_lpips}{0.020}{}{1}
\resultdef{opaq4/syntheagle4s_C_opaq4_detachTL_3cam}{mid_mask_lpips}{0.181}{}{1}
\resultdef{opaq4/syntheagle4s_C_opaq4_detachTL_3cam}{mid_mask_psnr}{19.88}{}{1}
\resultdef{opaq4/syntheagle4s_C_opaq4_detachTL_3cam}{mid_mask_ssim}{0.759}{}{1}
\resultdef{opaq4/syntheagle4s_C_opaq4_detachTL_3cam}{mid_psnr}{32.96}{}{1}
\resultdef{opaq4/syntheagle4s_C_opaq4_detachTL_3cam}{mid_ssim}{0.988}{}{1}
\resultdef{opaq4/syntheagle4s_C_opaq4_detachTL_3cam}{n_dynamic}{16563}{}{1}
\resultdef{opaq4/syntheagle4s_C_opaq4_detachTL_3cam}{n_static}{381295}{}{1}
\resultdef{opaq4/syntheagle4s_C_opaq4_detachTL_3cam}{psnr}{33.71}{}{1}
\resultdef{opaq4/syntheagle4s_C_opaq4_detachTL_3cam}{ssim}{0.990}{}{1}
\resultdef{opaq4/syntheagle4s_C_opaq4_detachTL_3cam}{train_minutes}{56}{}{1}
\resultdef{opaq4/syntheagle4s_C_opaq4_drop0_3cam}{iter_ms_p50}{100}{}{1}
\resultdef{opaq4/syntheagle4s_C_opaq4_drop0_3cam}{iter_ms_p95}{176}{}{1}
\resultdef{opaq4/syntheagle4s_C_opaq4_drop0_3cam}{lpips}{0.017}{}{1}
\resultdef{opaq4/syntheagle4s_C_opaq4_drop0_3cam}{mask_lpips}{0.152}{}{1}
\resultdef{opaq4/syntheagle4s_C_opaq4_drop0_3cam}{mask_psnr}{21.20}{}{1}
\resultdef{opaq4/syntheagle4s_C_opaq4_drop0_3cam}{mask_ssim}{0.815}{}{1}
\resultdef{opaq4/syntheagle4s_C_opaq4_drop0_3cam}{mid_lpips}{0.017}{}{1}
\resultdef{opaq4/syntheagle4s_C_opaq4_drop0_3cam}{mid_mask_lpips}{0.158}{}{1}
\resultdef{opaq4/syntheagle4s_C_opaq4_drop0_3cam}{mid_mask_psnr}{20.67}{}{1}
\resultdef{opaq4/syntheagle4s_C_opaq4_drop0_3cam}{mid_mask_ssim}{0.793}{}{1}
\resultdef{opaq4/syntheagle4s_C_opaq4_drop0_3cam}{mid_psnr}{33.74}{}{1}
\resultdef{opaq4/syntheagle4s_C_opaq4_drop0_3cam}{mid_ssim}{0.990}{}{1}
\resultdef{opaq4/syntheagle4s_C_opaq4_drop0_3cam}{n_dynamic}{16186}{}{1}
\resultdef{opaq4/syntheagle4s_C_opaq4_drop0_3cam}{n_static}{382385}{}{1}
\resultdef{opaq4/syntheagle4s_C_opaq4_drop0_3cam}{psnr}{34.27}{}{1}
\resultdef{opaq4/syntheagle4s_C_opaq4_drop0_3cam}{ssim}{0.991}{}{1}
\resultdef{opaq4/syntheagle4s_C_opaq4_drop0_3cam}{train_minutes}{47}{}{1}
\resultdef{opaq4/syntheagle4s_C_opaq4_opaLate_3cam}{iter_ms_p50}{80}{}{1}
\resultdef{opaq4/syntheagle4s_C_opaq4_opaLate_3cam}{iter_ms_p95}{162}{}{1}
\resultdef{opaq4/syntheagle4s_C_opaq4_opaLate_3cam}{lpips}{0.019}{}{1}
\resultdef{opaq4/syntheagle4s_C_opaq4_opaLate_3cam}{mask_lpips}{0.182}{}{1}
\resultdef{opaq4/syntheagle4s_C_opaq4_opaLate_3cam}{mask_psnr}{20.46}{}{1}
\resultdef{opaq4/syntheagle4s_C_opaq4_opaLate_3cam}{mask_ssim}{0.788}{}{1}
\resultdef{opaq4/syntheagle4s_C_opaq4_opaLate_3cam}{mid_lpips}{0.020}{}{1}
\resultdef{opaq4/syntheagle4s_C_opaq4_opaLate_3cam}{mid_mask_lpips}{0.185}{}{1}
\resultdef{opaq4/syntheagle4s_C_opaq4_opaLate_3cam}{mid_mask_psnr}{19.87}{}{1}
\resultdef{opaq4/syntheagle4s_C_opaq4_opaLate_3cam}{mid_mask_ssim}{0.763}{}{1}
\resultdef{opaq4/syntheagle4s_C_opaq4_opaLate_3cam}{mid_psnr}{32.95}{}{1}
\resultdef{opaq4/syntheagle4s_C_opaq4_opaLate_3cam}{mid_ssim}{0.988}{}{1}
\resultdef{opaq4/syntheagle4s_C_opaq4_opaLate_3cam}{n_dynamic}{12405}{}{1}
\resultdef{opaq4/syntheagle4s_C_opaq4_opaLate_3cam}{n_static}{384150}{}{1}
\resultdef{opaq4/syntheagle4s_C_opaq4_opaLate_3cam}{psnr}{33.54}{}{1}
\resultdef{opaq4/syntheagle4s_C_opaq4_opaLate_3cam}{ssim}{0.989}{}{1}
\resultdef{opaq4/syntheagle4s_C_opaq4_opaLate_3cam}{train_minutes}{41}{}{1}
\resultdef{opaq4/syntheagle4s_C_opaq4_tl1alive_3cam}{iter_ms_p50}{89}{}{1}
\resultdef{opaq4/syntheagle4s_C_opaq4_tl1alive_3cam}{iter_ms_p95}{158}{}{1}
\resultdef{opaq4/syntheagle4s_C_opaq4_tl1alive_3cam}{lpips}{0.018}{}{1}
\resultdef{opaq4/syntheagle4s_C_opaq4_tl1alive_3cam}{mask_lpips}{0.170}{}{1}
\resultdef{opaq4/syntheagle4s_C_opaq4_tl1alive_3cam}{mask_psnr}{20.64}{}{1}
\resultdef{opaq4/syntheagle4s_C_opaq4_tl1alive_3cam}{mask_ssim}{0.794}{}{1}
\resultdef{opaq4/syntheagle4s_C_opaq4_tl1alive_3cam}{mid_lpips}{0.019}{}{1}
\resultdef{opaq4/syntheagle4s_C_opaq4_tl1alive_3cam}{mid_mask_lpips}{0.175}{}{1}
\resultdef{opaq4/syntheagle4s_C_opaq4_tl1alive_3cam}{mid_mask_psnr}{20.04}{}{1}
\resultdef{opaq4/syntheagle4s_C_opaq4_tl1alive_3cam}{mid_mask_ssim}{0.768}{}{1}
\resultdef{opaq4/syntheagle4s_C_opaq4_tl1alive_3cam}{mid_psnr}{33.12}{}{1}
\resultdef{opaq4/syntheagle4s_C_opaq4_tl1alive_3cam}{mid_ssim}{0.988}{}{1}
\resultdef{opaq4/syntheagle4s_C_opaq4_tl1alive_3cam}{n_dynamic}{17287}{}{1}
\resultdef{opaq4/syntheagle4s_C_opaq4_tl1alive_3cam}{n_static}{382343}{}{1}
\resultdef{opaq4/syntheagle4s_C_opaq4_tl1alive_3cam}{psnr}{33.72}{}{1}
\resultdef{opaq4/syntheagle4s_C_opaq4_tl1alive_3cam}{ssim}{0.990}{}{1}
\resultdef{opaq4/syntheagle4s_C_opaq4_tl1alive_3cam}{train_minutes}{44}{}{1}
\resultdef{opaq5/syntheagle4s_C_opaq5_appearBalance_3cam}{iter_ms_p50}{90}{}{1}
\resultdef{opaq5/syntheagle4s_C_opaq5_appearBalance_3cam}{iter_ms_p95}{160}{}{1}
\resultdef{opaq5/syntheagle4s_C_opaq5_appearBalance_3cam}{lpips}{0.016}{}{1}
\resultdef{opaq5/syntheagle4s_C_opaq5_appearBalance_3cam}{mask_lpips}{0.138}{}{1}
\resultdef{opaq5/syntheagle4s_C_opaq5_appearBalance_3cam}{mask_psnr}{20.54}{}{1}
\resultdef{opaq5/syntheagle4s_C_opaq5_appearBalance_3cam}{mask_ssim}{0.796}{}{1}
\resultdef{opaq5/syntheagle4s_C_opaq5_appearBalance_3cam}{mid_lpips}{0.016}{}{1}
\resultdef{opaq5/syntheagle4s_C_opaq5_appearBalance_3cam}{mid_mask_lpips}{0.144}{}{1}
\resultdef{opaq5/syntheagle4s_C_opaq5_appearBalance_3cam}{mid_mask_psnr}{19.90}{}{1}
\resultdef{opaq5/syntheagle4s_C_opaq5_appearBalance_3cam}{mid_mask_ssim}{0.769}{}{1}
\resultdef{opaq5/syntheagle4s_C_opaq5_appearBalance_3cam}{mid_psnr}{32.98}{}{1}
\resultdef{opaq5/syntheagle4s_C_opaq5_appearBalance_3cam}{mid_ssim}{0.988}{}{1}
\resultdef{opaq5/syntheagle4s_C_opaq5_appearBalance_3cam}{n_dynamic}{15645}{}{1}
\resultdef{opaq5/syntheagle4s_C_opaq5_appearBalance_3cam}{n_static}{383233}{}{1}
\resultdef{opaq5/syntheagle4s_C_opaq5_appearBalance_3cam}{psnr}{33.62}{}{1}
\resultdef{opaq5/syntheagle4s_C_opaq5_appearBalance_3cam}{ssim}{0.990}{}{1}
\resultdef{opaq5/syntheagle4s_C_opaq5_appearBalance_3cam}{train_minutes}{44}{}{1}
\resultdef{opaq5/syntheagle4s_C_opaq5_appearDetachLpips_3cam}{iter_ms_p50}{91}{}{1}
\resultdef{opaq5/syntheagle4s_C_opaq5_appearDetachLpips_3cam}{iter_ms_p95}{153}{}{1}
\resultdef{opaq5/syntheagle4s_C_opaq5_appearDetachLpips_3cam}{lpips}{0.011}{}{1}
\resultdef{opaq5/syntheagle4s_C_opaq5_appearDetachLpips_3cam}{mask_lpips}{0.119}{}{1}
\resultdef{opaq5/syntheagle4s_C_opaq5_appearDetachLpips_3cam}{mask_psnr}{19.56}{}{1}
\resultdef{opaq5/syntheagle4s_C_opaq5_appearDetachLpips_3cam}{mask_ssim}{0.753}{}{1}
\resultdef{opaq5/syntheagle4s_C_opaq5_appearDetachLpips_3cam}{mid_lpips}{0.012}{}{1}
\resultdef{opaq5/syntheagle4s_C_opaq5_appearDetachLpips_3cam}{mid_mask_lpips}{0.126}{}{1}
\resultdef{opaq5/syntheagle4s_C_opaq5_appearDetachLpips_3cam}{mid_mask_psnr}{19.07}{}{1}
\resultdef{opaq5/syntheagle4s_C_opaq5_appearDetachLpips_3cam}{mid_mask_ssim}{0.729}{}{1}
\resultdef{opaq5/syntheagle4s_C_opaq5_appearDetachLpips_3cam}{mid_psnr}{32.15}{}{1}
\resultdef{opaq5/syntheagle4s_C_opaq5_appearDetachLpips_3cam}{mid_ssim}{0.986}{}{1}
\resultdef{opaq5/syntheagle4s_C_opaq5_appearDetachLpips_3cam}{n_dynamic}{16984}{}{1}
\resultdef{opaq5/syntheagle4s_C_opaq5_appearDetachLpips_3cam}{n_static}{474195}{}{1}
\resultdef{opaq5/syntheagle4s_C_opaq5_appearDetachLpips_3cam}{psnr}{32.64}{}{1}
\resultdef{opaq5/syntheagle4s_C_opaq5_appearDetachLpips_3cam}{ssim}{0.988}{}{1}
\resultdef{opaq5/syntheagle4s_C_opaq5_appearDetachLpips_3cam}{train_minutes}{44}{}{1}
\resultdef{opaq5/syntheagle4s_C_opaq5_appearDetach_3cam}{iter_ms_p50}{166}{}{1}
\resultdef{opaq5/syntheagle4s_C_opaq5_appearDetach_3cam}{iter_ms_p95}{375}{}{1}
\resultdef{opaq5/syntheagle4s_C_opaq5_appearDetach_3cam}{lpips}{0.019}{}{1}
\resultdef{opaq5/syntheagle4s_C_opaq5_appearDetach_3cam}{mask_lpips}{0.172}{}{1}
\resultdef{opaq5/syntheagle4s_C_opaq5_appearDetach_3cam}{mask_psnr}{19.79}{}{1}
\resultdef{opaq5/syntheagle4s_C_opaq5_appearDetach_3cam}{mask_ssim}{0.760}{}{1}
\resultdef{opaq5/syntheagle4s_C_opaq5_appearDetach_3cam}{mid_lpips}{0.020}{}{1}
\resultdef{opaq5/syntheagle4s_C_opaq5_appearDetach_3cam}{mid_mask_lpips}{0.177}{}{1}
\resultdef{opaq5/syntheagle4s_C_opaq5_appearDetach_3cam}{mid_mask_psnr}{19.31}{}{1}
\resultdef{opaq5/syntheagle4s_C_opaq5_appearDetach_3cam}{mid_mask_ssim}{0.736}{}{1}
\resultdef{opaq5/syntheagle4s_C_opaq5_appearDetach_3cam}{mid_psnr}{32.38}{}{1}
\resultdef{opaq5/syntheagle4s_C_opaq5_appearDetach_3cam}{mid_ssim}{0.987}{}{1}
\resultdef{opaq5/syntheagle4s_C_opaq5_appearDetach_3cam}{n_dynamic}{14267}{}{1}
\resultdef{opaq5/syntheagle4s_C_opaq5_appearDetach_3cam}{n_static}{377299}{}{1}
\resultdef{opaq5/syntheagle4s_C_opaq5_appearDetach_3cam}{psnr}{32.87}{}{1}
\resultdef{opaq5/syntheagle4s_C_opaq5_appearDetach_3cam}{ssim}{0.988}{}{1}
\resultdef{opaq5/syntheagle4s_C_opaq5_appearDetach_3cam}{train_minutes}{86}{}{1}
\resultdef{opaq5/syntheagle4s_C_opaq5_colorDetach_3cam}{iter_ms_p50}{212}{}{1}
\resultdef{opaq5/syntheagle4s_C_opaq5_colorDetach_3cam}{iter_ms_p95}{451}{}{1}
\resultdef{opaq5/syntheagle4s_C_opaq5_colorDetach_3cam}{lpips}{0.017}{}{1}
\resultdef{opaq5/syntheagle4s_C_opaq5_colorDetach_3cam}{mask_lpips}{0.154}{}{1}
\resultdef{opaq5/syntheagle4s_C_opaq5_colorDetach_3cam}{mask_psnr}{20.48}{}{1}
\resultdef{opaq5/syntheagle4s_C_opaq5_colorDetach_3cam}{mask_ssim}{0.788}{}{1}
\resultdef{opaq5/syntheagle4s_C_opaq5_colorDetach_3cam}{mid_lpips}{0.018}{}{1}
\resultdef{opaq5/syntheagle4s_C_opaq5_colorDetach_3cam}{mid_mask_lpips}{0.160}{}{1}
\resultdef{opaq5/syntheagle4s_C_opaq5_colorDetach_3cam}{mid_mask_psnr}{19.94}{}{1}
\resultdef{opaq5/syntheagle4s_C_opaq5_colorDetach_3cam}{mid_mask_ssim}{0.763}{}{1}
\resultdef{opaq5/syntheagle4s_C_opaq5_colorDetach_3cam}{mid_psnr}{33.01}{}{1}
\resultdef{opaq5/syntheagle4s_C_opaq5_colorDetach_3cam}{mid_ssim}{0.988}{}{1}
\resultdef{opaq5/syntheagle4s_C_opaq5_colorDetach_3cam}{n_dynamic}{15216}{}{1}
\resultdef{opaq5/syntheagle4s_C_opaq5_colorDetach_3cam}{n_static}{378092}{}{1}
\resultdef{opaq5/syntheagle4s_C_opaq5_colorDetach_3cam}{psnr}{33.56}{}{1}
\resultdef{opaq5/syntheagle4s_C_opaq5_colorDetach_3cam}{ssim}{0.989}{}{1}
\resultdef{opaq5/syntheagle4s_C_opaq5_colorDetach_3cam}{train_minutes}{110}{}{1}
\resultdef{opaq5/syntheagle4s_C_opaq5_sharpenLpips_3cam}{iter_ms_p50}{71}{}{1}
\resultdef{opaq5/syntheagle4s_C_opaq5_sharpenLpips_3cam}{iter_ms_p95}{130}{}{1}
\resultdef{opaq5/syntheagle4s_C_opaq5_sharpenLpips_3cam}{lpips}{0.009}{}{1}
\resultdef{opaq5/syntheagle4s_C_opaq5_sharpenLpips_3cam}{mask_lpips}{0.094}{}{1}
\resultdef{opaq5/syntheagle4s_C_opaq5_sharpenLpips_3cam}{mask_psnr}{20.14}{}{1}
\resultdef{opaq5/syntheagle4s_C_opaq5_sharpenLpips_3cam}{mask_ssim}{0.784}{}{1}
\resultdef{opaq5/syntheagle4s_C_opaq5_sharpenLpips_3cam}{mid_lpips}{0.010}{}{1}
\resultdef{opaq5/syntheagle4s_C_opaq5_sharpenLpips_3cam}{mid_mask_lpips}{0.104}{}{1}
\resultdef{opaq5/syntheagle4s_C_opaq5_sharpenLpips_3cam}{mid_mask_psnr}{19.41}{}{1}
\resultdef{opaq5/syntheagle4s_C_opaq5_sharpenLpips_3cam}{mid_mask_ssim}{0.753}{}{1}
\resultdef{opaq5/syntheagle4s_C_opaq5_sharpenLpips_3cam}{mid_psnr}{32.49}{}{1}
\resultdef{opaq5/syntheagle4s_C_opaq5_sharpenLpips_3cam}{mid_ssim}{0.988}{}{1}
\resultdef{opaq5/syntheagle4s_C_opaq5_sharpenLpips_3cam}{n_dynamic}{20378}{}{1}
\resultdef{opaq5/syntheagle4s_C_opaq5_sharpenLpips_3cam}{n_static}{479277}{}{1}
\resultdef{opaq5/syntheagle4s_C_opaq5_sharpenLpips_3cam}{psnr}{33.22}{}{1}
\resultdef{opaq5/syntheagle4s_C_opaq5_sharpenLpips_3cam}{ssim}{0.989}{}{1}
\resultdef{opaq5/syntheagle4s_C_opaq5_sharpenLpips_3cam}{train_minutes}{35}{}{1}
\resultdef{opaq6/bird_C_opaq6_SfirstOff}{iter_ms_p50}{205}{}{1}
\resultdef{opaq6/bird_C_opaq6_SfirstOff}{iter_ms_p95}{298}{}{1}
\resultdef{opaq6/bird_C_opaq6_SfirstOff}{lpips}{0.057}{}{1}
\resultdef{opaq6/bird_C_opaq6_SfirstOff}{mask_lpips}{0.124}{}{1}
\resultdef{opaq6/bird_C_opaq6_SfirstOff}{mask_psnr}{25.52}{}{1}
\resultdef{opaq6/bird_C_opaq6_SfirstOff}{mask_ssim}{0.723}{}{1}
\resultdef{opaq6/bird_C_opaq6_SfirstOff}{mid_lpips}{0.067}{}{1}
\resultdef{opaq6/bird_C_opaq6_SfirstOff}{mid_mask_lpips}{0.151}{}{1}
\resultdef{opaq6/bird_C_opaq6_SfirstOff}{mid_mask_psnr}{23.93}{}{1}
\resultdef{opaq6/bird_C_opaq6_SfirstOff}{mid_mask_ssim}{0.691}{}{1}
\resultdef{opaq6/bird_C_opaq6_SfirstOff}{mid_psnr}{31.30}{}{1}
\resultdef{opaq6/bird_C_opaq6_SfirstOff}{mid_ssim}{0.890}{}{1}
\resultdef{opaq6/bird_C_opaq6_SfirstOff}{n_dynamic}{53692}{}{1}
\resultdef{opaq6/bird_C_opaq6_SfirstOff}{n_static}{62130}{}{1}
\resultdef{opaq6/bird_C_opaq6_SfirstOff}{psnr}{32.48}{}{1}
\resultdef{opaq6/bird_C_opaq6_SfirstOff}{sensor_c_neg}{0.106}{}{1}
\resultdef{opaq6/bird_C_opaq6_SfirstOff}{sensor_c_pos}{0.104}{}{1}
\resultdef{opaq6/bird_C_opaq6_SfirstOff}{sensor_warp_max_dev}{0.241}{}{1}
\resultdef{opaq6/bird_C_opaq6_SfirstOff}{ssim}{0.896}{}{1}
\resultdef{opaq6/bird_C_opaq6_SfirstOff}{train_minutes}{94}{}{1}
\resultdef{opaq6/bird_C_opaq6_SholesKeepLik}{iter_ms_p50}{421}{}{1}
\resultdef{opaq6/bird_C_opaq6_SholesKeepLik}{iter_ms_p95}{751}{}{1}
\resultdef{opaq6/bird_C_opaq6_SholesKeepLik}{lpips}{0.058}{}{1}
\resultdef{opaq6/bird_C_opaq6_SholesKeepLik}{mask_lpips}{0.124}{}{1}
\resultdef{opaq6/bird_C_opaq6_SholesKeepLik}{mask_psnr}{25.81}{}{1}
\resultdef{opaq6/bird_C_opaq6_SholesKeepLik}{mask_ssim}{0.731}{}{1}
\resultdef{opaq6/bird_C_opaq6_SholesKeepLik}{mid_lpips}{0.068}{}{1}
\resultdef{opaq6/bird_C_opaq6_SholesKeepLik}{mid_mask_lpips}{0.153}{}{1}
\resultdef{opaq6/bird_C_opaq6_SholesKeepLik}{mid_mask_psnr}{24.30}{}{1}
\resultdef{opaq6/bird_C_opaq6_SholesKeepLik}{mid_mask_ssim}{0.698}{}{1}
\resultdef{opaq6/bird_C_opaq6_SholesKeepLik}{mid_psnr}{31.37}{}{1}
\resultdef{opaq6/bird_C_opaq6_SholesKeepLik}{mid_ssim}{0.891}{}{1}
\resultdef{opaq6/bird_C_opaq6_SholesKeepLik}{n_dynamic}{43242}{}{1}
\resultdef{opaq6/bird_C_opaq6_SholesKeepLik}{n_static}{63487}{}{1}
\resultdef{opaq6/bird_C_opaq6_SholesKeepLik}{psnr}{32.57}{}{1}
\resultdef{opaq6/bird_C_opaq6_SholesKeepLik}{sensor_c_neg}{0.107}{}{1}
\resultdef{opaq6/bird_C_opaq6_SholesKeepLik}{sensor_c_pos}{0.105}{}{1}
\resultdef{opaq6/bird_C_opaq6_SholesKeepLik}{sensor_warp_max_dev}{0.220}{}{1}
\resultdef{opaq6/bird_C_opaq6_SholesKeepLik}{ssim}{0.897}{}{1}
\resultdef{opaq6/bird_C_opaq6_SholesKeepLik}{train_minutes}{206}{}{1}
\resultdef{opaq6/bird_C_opaq6_firstOff}{iter_ms_p50}{79}{}{1}
\resultdef{opaq6/bird_C_opaq6_firstOff}{iter_ms_p95}{135}{}{1}
\resultdef{opaq6/bird_C_opaq6_firstOff}{lpips}{0.058}{}{1}
\resultdef{opaq6/bird_C_opaq6_firstOff}{mask_lpips}{0.121}{}{1}
\resultdef{opaq6/bird_C_opaq6_firstOff}{mask_psnr}{25.87}{}{1}
\resultdef{opaq6/bird_C_opaq6_firstOff}{mask_ssim}{0.742}{}{1}
\resultdef{opaq6/bird_C_opaq6_firstOff}{mid_lpips}{0.066}{}{1}
\resultdef{opaq6/bird_C_opaq6_firstOff}{mid_mask_lpips}{0.148}{}{1}
\resultdef{opaq6/bird_C_opaq6_firstOff}{mid_mask_psnr}{24.34}{}{1}
\resultdef{opaq6/bird_C_opaq6_firstOff}{mid_mask_ssim}{0.716}{}{1}
\resultdef{opaq6/bird_C_opaq6_firstOff}{mid_psnr}{31.34}{}{1}
\resultdef{opaq6/bird_C_opaq6_firstOff}{mid_ssim}{0.892}{}{1}
\resultdef{opaq6/bird_C_opaq6_firstOff}{n_dynamic}{49213}{}{1}
\resultdef{opaq6/bird_C_opaq6_firstOff}{n_static}{75919}{}{1}
\resultdef{opaq6/bird_C_opaq6_firstOff}{psnr}{32.48}{}{1}
\resultdef{opaq6/bird_C_opaq6_firstOff}{ssim}{0.897}{}{1}
\resultdef{opaq6/bird_C_opaq6_firstOff}{train_minutes}{38}{}{1}
\resultdef{opaq6/bird_C_opaq6_holesKeepLik}{iter_ms_p50}{173}{}{1}
\resultdef{opaq6/bird_C_opaq6_holesKeepLik}{iter_ms_p95}{443}{}{1}
\resultdef{opaq6/bird_C_opaq6_holesKeepLik}{lpips}{0.060}{}{1}
\resultdef{opaq6/bird_C_opaq6_holesKeepLik}{mask_lpips}{0.124}{}{1}
\resultdef{opaq6/bird_C_opaq6_holesKeepLik}{mask_psnr}{25.95}{}{1}
\resultdef{opaq6/bird_C_opaq6_holesKeepLik}{mask_ssim}{0.745}{}{1}
\resultdef{opaq6/bird_C_opaq6_holesKeepLik}{mid_lpips}{0.069}{}{1}
\resultdef{opaq6/bird_C_opaq6_holesKeepLik}{mid_mask_lpips}{0.145}{}{1}
\resultdef{opaq6/bird_C_opaq6_holesKeepLik}{mid_mask_psnr}{24.63}{}{1}
\resultdef{opaq6/bird_C_opaq6_holesKeepLik}{mid_mask_ssim}{0.721}{}{1}
\resultdef{opaq6/bird_C_opaq6_holesKeepLik}{mid_psnr}{31.52}{}{1}
\resultdef{opaq6/bird_C_opaq6_holesKeepLik}{mid_ssim}{0.893}{}{1}
\resultdef{opaq6/bird_C_opaq6_holesKeepLik}{n_dynamic}{50514}{}{1}
\resultdef{opaq6/bird_C_opaq6_holesKeepLik}{n_static}{81965}{}{1}
\resultdef{opaq6/bird_C_opaq6_holesKeepLik}{psnr}{32.56}{}{1}
\resultdef{opaq6/bird_C_opaq6_holesKeepLik}{ssim}{0.897}{}{1}
\resultdef{opaq6/bird_C_opaq6_holesKeepLik}{train_minutes}{94}{}{1}
\resultdef{opaq6/bird_C_opaq6_holesLik}{iter_ms_p50}{69}{}{1}
\resultdef{opaq6/bird_C_opaq6_holesLik}{iter_ms_p95}{141}{}{1}
\resultdef{opaq6/bird_C_opaq6_holesLik}{lpips}{0.076}{}{1}
\resultdef{opaq6/bird_C_opaq6_holesLik}{mask_lpips}{0.165}{}{1}
\resultdef{opaq6/bird_C_opaq6_holesLik}{mask_psnr}{23.83}{}{1}
\resultdef{opaq6/bird_C_opaq6_holesLik}{mask_ssim}{0.710}{}{1}
\resultdef{opaq6/bird_C_opaq6_holesLik}{mid_lpips}{0.093}{}{1}
\resultdef{opaq6/bird_C_opaq6_holesLik}{mid_mask_lpips}{0.208}{}{1}
\resultdef{opaq6/bird_C_opaq6_holesLik}{mid_mask_psnr}{21.81}{}{1}
\resultdef{opaq6/bird_C_opaq6_holesLik}{mid_mask_ssim}{0.676}{}{1}
\resultdef{opaq6/bird_C_opaq6_holesLik}{mid_psnr}{28.94}{}{1}
\resultdef{opaq6/bird_C_opaq6_holesLik}{mid_ssim}{0.883}{}{1}
\resultdef{opaq6/bird_C_opaq6_holesLik}{n_dynamic}{55067}{}{1}
\resultdef{opaq6/bird_C_opaq6_holesLik}{n_static}{52500}{}{1}
\resultdef{opaq6/bird_C_opaq6_holesLik}{psnr}{30.78}{}{1}
\resultdef{opaq6/bird_C_opaq6_holesLik}{ssim}{0.891}{}{1}
\resultdef{opaq6/bird_C_opaq6_holesLik}{train_minutes}{35}{}{1}
\resultdef{opaq6/excavator_C_opaq6_SfirstOff}{iter_ms_p50}{540}{}{1}
\resultdef{opaq6/excavator_C_opaq6_SfirstOff}{iter_ms_p95}{888}{}{1}
\resultdef{opaq6/excavator_C_opaq6_SfirstOff}{lpips}{0.074}{}{1}
\resultdef{opaq6/excavator_C_opaq6_SfirstOff}{mask_lpips}{0.105}{}{1}
\resultdef{opaq6/excavator_C_opaq6_SfirstOff}{mask_psnr}{26.62}{}{1}
\resultdef{opaq6/excavator_C_opaq6_SfirstOff}{mask_ssim}{0.798}{}{1}
\resultdef{opaq6/excavator_C_opaq6_SfirstOff}{mid_lpips}{0.085}{}{1}
\resultdef{opaq6/excavator_C_opaq6_SfirstOff}{mid_mask_lpips}{0.125}{}{1}
\resultdef{opaq6/excavator_C_opaq6_SfirstOff}{mid_mask_psnr}{25.44}{}{1}
\resultdef{opaq6/excavator_C_opaq6_SfirstOff}{mid_mask_ssim}{0.774}{}{1}
\resultdef{opaq6/excavator_C_opaq6_SfirstOff}{mid_psnr}{30.64}{}{1}
\resultdef{opaq6/excavator_C_opaq6_SfirstOff}{mid_ssim}{0.907}{}{1}
\resultdef{opaq6/excavator_C_opaq6_SfirstOff}{n_dynamic}{38479}{}{1}
\resultdef{opaq6/excavator_C_opaq6_SfirstOff}{n_static}{47611}{}{1}
\resultdef{opaq6/excavator_C_opaq6_SfirstOff}{psnr}{31.68}{}{1}
\resultdef{opaq6/excavator_C_opaq6_SfirstOff}{sensor_c_neg}{0.132}{}{1}
\resultdef{opaq6/excavator_C_opaq6_SfirstOff}{sensor_c_pos}{0.128}{}{1}
\resultdef{opaq6/excavator_C_opaq6_SfirstOff}{sensor_warp_max_dev}{0.242}{}{1}
\resultdef{opaq6/excavator_C_opaq6_SfirstOff}{ssim}{0.915}{}{1}
\resultdef{opaq6/excavator_C_opaq6_SfirstOff}{train_minutes}{256}{}{1}
\resultdef{opaq6/excavator_C_opaq6_firstOff}{iter_ms_p50}{63}{}{1}
\resultdef{opaq6/excavator_C_opaq6_firstOff}{iter_ms_p95}{119}{}{1}
\resultdef{opaq6/excavator_C_opaq6_firstOff}{lpips}{0.086}{}{1}
\resultdef{opaq6/excavator_C_opaq6_firstOff}{mask_lpips}{0.122}{}{1}
\resultdef{opaq6/excavator_C_opaq6_firstOff}{mask_psnr}{26.47}{}{1}
\resultdef{opaq6/excavator_C_opaq6_firstOff}{mask_ssim}{0.792}{}{1}
\resultdef{opaq6/excavator_C_opaq6_firstOff}{mid_lpips}{0.099}{}{1}
\resultdef{opaq6/excavator_C_opaq6_firstOff}{mid_mask_lpips}{0.146}{}{1}
\resultdef{opaq6/excavator_C_opaq6_firstOff}{mid_mask_psnr}{25.17}{}{1}
\resultdef{opaq6/excavator_C_opaq6_firstOff}{mid_mask_ssim}{0.768}{}{1}
\resultdef{opaq6/excavator_C_opaq6_firstOff}{mid_psnr}{30.32}{}{1}
\resultdef{opaq6/excavator_C_opaq6_firstOff}{mid_ssim}{0.905}{}{1}
\resultdef{opaq6/excavator_C_opaq6_firstOff}{n_dynamic}{33847}{}{1}
\resultdef{opaq6/excavator_C_opaq6_firstOff}{n_static}{53627}{}{1}
\resultdef{opaq6/excavator_C_opaq6_firstOff}{psnr}{31.45}{}{1}
\resultdef{opaq6/excavator_C_opaq6_firstOff}{ssim}{0.913}{}{1}
\resultdef{opaq6/excavator_C_opaq6_firstOff}{train_minutes}{32}{}{1}
\resultdef{opaq6/excavator_C_opaq6_holesKeepLik}{iter_ms_p50}{269}{}{1}
\resultdef{opaq6/excavator_C_opaq6_holesKeepLik}{iter_ms_p95}{541}{}{1}
\resultdef{opaq6/excavator_C_opaq6_holesKeepLik}{lpips}{0.085}{}{1}
\resultdef{opaq6/excavator_C_opaq6_holesKeepLik}{mask_lpips}{0.122}{}{1}
\resultdef{opaq6/excavator_C_opaq6_holesKeepLik}{mask_psnr}{26.64}{}{1}
\resultdef{opaq6/excavator_C_opaq6_holesKeepLik}{mask_ssim}{0.798}{}{1}
\resultdef{opaq6/excavator_C_opaq6_holesKeepLik}{mid_lpips}{0.098}{}{1}
\resultdef{opaq6/excavator_C_opaq6_holesKeepLik}{mid_mask_lpips}{0.144}{}{1}
\resultdef{opaq6/excavator_C_opaq6_holesKeepLik}{mid_mask_psnr}{25.47}{}{1}
\resultdef{opaq6/excavator_C_opaq6_holesKeepLik}{mid_mask_ssim}{0.774}{}{1}
\resultdef{opaq6/excavator_C_opaq6_holesKeepLik}{mid_psnr}{30.55}{}{1}
\resultdef{opaq6/excavator_C_opaq6_holesKeepLik}{mid_ssim}{0.907}{}{1}
\resultdef{opaq6/excavator_C_opaq6_holesKeepLik}{n_dynamic}{38154}{}{1}
\resultdef{opaq6/excavator_C_opaq6_holesKeepLik}{n_static}{48802}{}{1}
\resultdef{opaq6/excavator_C_opaq6_holesKeepLik}{psnr}{31.62}{}{1}
\resultdef{opaq6/excavator_C_opaq6_holesKeepLik}{ssim}{0.915}{}{1}
\resultdef{opaq6/excavator_C_opaq6_holesKeepLik}{train_minutes}{135}{}{1}
\resultdef{opaq6/excavator_C_opaq6_holesLik}{iter_ms_p50}{99}{}{1}
\resultdef{opaq6/excavator_C_opaq6_holesLik}{iter_ms_p95}{181}{}{1}
\resultdef{opaq6/excavator_C_opaq6_holesLik}{lpips}{0.096}{}{1}
\resultdef{opaq6/excavator_C_opaq6_holesLik}{mask_lpips}{0.128}{}{1}
\resultdef{opaq6/excavator_C_opaq6_holesLik}{mask_psnr}{25.51}{}{1}
\resultdef{opaq6/excavator_C_opaq6_holesLik}{mask_ssim}{0.792}{}{1}
\resultdef{opaq6/excavator_C_opaq6_holesLik}{mid_lpips}{0.116}{}{1}
\resultdef{opaq6/excavator_C_opaq6_holesLik}{mid_mask_lpips}{0.156}{}{1}
\resultdef{opaq6/excavator_C_opaq6_holesLik}{mid_mask_psnr}{23.69}{}{1}
\resultdef{opaq6/excavator_C_opaq6_holesLik}{mid_mask_ssim}{0.762}{}{1}
\resultdef{opaq6/excavator_C_opaq6_holesLik}{mid_psnr}{28.52}{}{1}
\resultdef{opaq6/excavator_C_opaq6_holesLik}{mid_ssim}{0.897}{}{1}
\resultdef{opaq6/excavator_C_opaq6_holesLik}{n_dynamic}{41226}{}{1}
\resultdef{opaq6/excavator_C_opaq6_holesLik}{n_static}{40466}{}{1}
\resultdef{opaq6/excavator_C_opaq6_holesLik}{psnr}{30.27}{}{1}
\resultdef{opaq6/excavator_C_opaq6_holesLik}{ssim}{0.909}{}{1}
\resultdef{opaq6/excavator_C_opaq6_holesLik}{train_minutes}{49}{}{1}
\resultdef{opaq6/jeep_posefix_C_opaq6_firstOff}{iter_ms_p50}{108}{}{1}
\resultdef{opaq6/jeep_posefix_C_opaq6_firstOff}{iter_ms_p95}{186}{}{1}
\resultdef{opaq6/jeep_posefix_C_opaq6_firstOff}{lpips}{0.054}{}{1}
\resultdef{opaq6/jeep_posefix_C_opaq6_firstOff}{mask_lpips}{0.110}{}{1}
\resultdef{opaq6/jeep_posefix_C_opaq6_firstOff}{mask_psnr}{25.44}{}{1}
\resultdef{opaq6/jeep_posefix_C_opaq6_firstOff}{mask_ssim}{0.727}{}{1}
\resultdef{opaq6/jeep_posefix_C_opaq6_firstOff}{mid_lpips}{0.059}{}{1}
\resultdef{opaq6/jeep_posefix_C_opaq6_firstOff}{mid_mask_lpips}{0.122}{}{1}
\resultdef{opaq6/jeep_posefix_C_opaq6_firstOff}{mid_mask_psnr}{24.71}{}{1}
\resultdef{opaq6/jeep_posefix_C_opaq6_firstOff}{mid_mask_ssim}{0.703}{}{1}
\resultdef{opaq6/jeep_posefix_C_opaq6_firstOff}{mid_psnr}{29.73}{}{1}
\resultdef{opaq6/jeep_posefix_C_opaq6_firstOff}{mid_ssim}{0.872}{}{1}
\resultdef{opaq6/jeep_posefix_C_opaq6_firstOff}{n_dynamic}{26348}{}{1}
\resultdef{opaq6/jeep_posefix_C_opaq6_firstOff}{n_static}{68488}{}{1}
\resultdef{opaq6/jeep_posefix_C_opaq6_firstOff}{psnr}{30.47}{}{1}
\resultdef{opaq6/jeep_posefix_C_opaq6_firstOff}{ssim}{0.879}{}{1}
\resultdef{opaq6/jeep_posefix_C_opaq6_firstOff}{train_minutes}{51}{}{1}
\resultdef{opaq6/jeep_posefix_C_opaq6_holesKeepLik}{iter_ms_p50}{259}{}{1}
\resultdef{opaq6/jeep_posefix_C_opaq6_holesKeepLik}{iter_ms_p95}{555}{}{1}
\resultdef{opaq6/jeep_posefix_C_opaq6_holesKeepLik}{lpips}{0.052}{}{1}
\resultdef{opaq6/jeep_posefix_C_opaq6_holesKeepLik}{mask_lpips}{0.103}{}{1}
\resultdef{opaq6/jeep_posefix_C_opaq6_holesKeepLik}{mask_psnr}{25.67}{}{1}
\resultdef{opaq6/jeep_posefix_C_opaq6_holesKeepLik}{mask_ssim}{0.738}{}{1}
\resultdef{opaq6/jeep_posefix_C_opaq6_holesKeepLik}{mid_lpips}{0.057}{}{1}
\resultdef{opaq6/jeep_posefix_C_opaq6_holesKeepLik}{mid_mask_lpips}{0.113}{}{1}
\resultdef{opaq6/jeep_posefix_C_opaq6_holesKeepLik}{mid_mask_psnr}{24.93}{}{1}
\resultdef{opaq6/jeep_posefix_C_opaq6_holesKeepLik}{mid_mask_ssim}{0.713}{}{1}
\resultdef{opaq6/jeep_posefix_C_opaq6_holesKeepLik}{mid_psnr}{29.88}{}{1}
\resultdef{opaq6/jeep_posefix_C_opaq6_holesKeepLik}{mid_ssim}{0.873}{}{1}
\resultdef{opaq6/jeep_posefix_C_opaq6_holesKeepLik}{n_dynamic}{29620}{}{1}
\resultdef{opaq6/jeep_posefix_C_opaq6_holesKeepLik}{n_static}{69336}{}{1}
\resultdef{opaq6/jeep_posefix_C_opaq6_holesKeepLik}{psnr}{30.61}{}{1}
\resultdef{opaq6/jeep_posefix_C_opaq6_holesKeepLik}{ssim}{0.881}{}{1}
\resultdef{opaq6/jeep_posefix_C_opaq6_holesKeepLik}{train_minutes}{130}{}{1}
\resultdef{opaq6/syntheagle4s_C_opaq6_firstOff_3cam}{iter_ms_p50}{52}{}{1}
\resultdef{opaq6/syntheagle4s_C_opaq6_firstOff_3cam}{iter_ms_p95}{102}{}{1}
\resultdef{opaq6/syntheagle4s_C_opaq6_firstOff_3cam}{lpips}{0.011}{}{1}
\resultdef{opaq6/syntheagle4s_C_opaq6_firstOff_3cam}{mask_lpips}{0.101}{}{1}
\resultdef{opaq6/syntheagle4s_C_opaq6_firstOff_3cam}{mask_psnr}{21.13}{}{1}
\resultdef{opaq6/syntheagle4s_C_opaq6_firstOff_3cam}{mask_ssim}{0.823}{}{1}
\resultdef{opaq6/syntheagle4s_C_opaq6_firstOff_3cam}{mid_lpips}{0.012}{}{1}
\resultdef{opaq6/syntheagle4s_C_opaq6_firstOff_3cam}{mid_mask_lpips}{0.110}{}{1}
\resultdef{opaq6/syntheagle4s_C_opaq6_firstOff_3cam}{mid_mask_psnr}{20.17}{}{1}
\resultdef{opaq6/syntheagle4s_C_opaq6_firstOff_3cam}{mid_mask_ssim}{0.788}{}{1}
\resultdef{opaq6/syntheagle4s_C_opaq6_firstOff_3cam}{mid_psnr}{33.25}{}{1}
\resultdef{opaq6/syntheagle4s_C_opaq6_firstOff_3cam}{mid_ssim}{0.989}{}{1}
\resultdef{opaq6/syntheagle4s_C_opaq6_firstOff_3cam}{n_dynamic}{16205}{}{1}
\resultdef{opaq6/syntheagle4s_C_opaq6_firstOff_3cam}{n_static}{381074}{}{1}
\resultdef{opaq6/syntheagle4s_C_opaq6_firstOff_3cam}{psnr}{34.20}{}{1}
\resultdef{opaq6/syntheagle4s_C_opaq6_firstOff_3cam}{ssim}{0.991}{}{1}
\resultdef{opaq6/syntheagle4s_C_opaq6_firstOff_3cam}{train_minutes}{27}{}{1}
\resultdef{opaq6/syntheagle4s_C_opaq6_holesKeepLik_3cam}{iter_ms_p50}{94}{}{1}
\resultdef{opaq6/syntheagle4s_C_opaq6_holesKeepLik_3cam}{iter_ms_p95}{178}{}{1}
\resultdef{opaq6/syntheagle4s_C_opaq6_holesKeepLik_3cam}{lpips}{0.012}{}{1}
\resultdef{opaq6/syntheagle4s_C_opaq6_holesKeepLik_3cam}{mask_lpips}{0.105}{}{1}
\resultdef{opaq6/syntheagle4s_C_opaq6_holesKeepLik_3cam}{mask_psnr}{21.12}{}{1}
\resultdef{opaq6/syntheagle4s_C_opaq6_holesKeepLik_3cam}{mask_ssim}{0.822}{}{1}
\resultdef{opaq6/syntheagle4s_C_opaq6_holesKeepLik_3cam}{mid_lpips}{0.013}{}{1}
\resultdef{opaq6/syntheagle4s_C_opaq6_holesKeepLik_3cam}{mid_mask_lpips}{0.112}{}{1}
\resultdef{opaq6/syntheagle4s_C_opaq6_holesKeepLik_3cam}{mid_mask_psnr}{20.30}{}{1}
\resultdef{opaq6/syntheagle4s_C_opaq6_holesKeepLik_3cam}{mid_mask_ssim}{0.791}{}{1}
\resultdef{opaq6/syntheagle4s_C_opaq6_holesKeepLik_3cam}{mid_psnr}{33.38}{}{1}
\resultdef{opaq6/syntheagle4s_C_opaq6_holesKeepLik_3cam}{mid_ssim}{0.990}{}{1}
\resultdef{opaq6/syntheagle4s_C_opaq6_holesKeepLik_3cam}{n_dynamic}{16617}{}{1}
\resultdef{opaq6/syntheagle4s_C_opaq6_holesKeepLik_3cam}{n_static}{382425}{}{1}
\resultdef{opaq6/syntheagle4s_C_opaq6_holesKeepLik_3cam}{psnr}{34.19}{}{1}
\resultdef{opaq6/syntheagle4s_C_opaq6_holesKeepLik_3cam}{ssim}{0.991}{}{1}
\resultdef{opaq6/syntheagle4s_C_opaq6_holesKeepLik_3cam}{train_minutes}{47}{}{1}
\resultdef{opaq6/syntheagle4s_C_opaq6_holesLik_3cam}{iter_ms_p50}{53}{}{1}
\resultdef{opaq6/syntheagle4s_C_opaq6_holesLik_3cam}{iter_ms_p95}{104}{}{1}
\resultdef{opaq6/syntheagle4s_C_opaq6_holesLik_3cam}{lpips}{0.012}{}{1}
\resultdef{opaq6/syntheagle4s_C_opaq6_holesLik_3cam}{mask_lpips}{0.111}{}{1}
\resultdef{opaq6/syntheagle4s_C_opaq6_holesLik_3cam}{mask_psnr}{19.75}{}{1}
\resultdef{opaq6/syntheagle4s_C_opaq6_holesLik_3cam}{mask_ssim}{0.774}{}{1}
\resultdef{opaq6/syntheagle4s_C_opaq6_holesLik_3cam}{mid_lpips}{0.013}{}{1}
\resultdef{opaq6/syntheagle4s_C_opaq6_holesLik_3cam}{mid_mask_lpips}{0.121}{}{1}
\resultdef{opaq6/syntheagle4s_C_opaq6_holesLik_3cam}{mid_mask_psnr}{18.72}{}{1}
\resultdef{opaq6/syntheagle4s_C_opaq6_holesLik_3cam}{mid_mask_ssim}{0.727}{}{1}
\resultdef{opaq6/syntheagle4s_C_opaq6_holesLik_3cam}{mid_psnr}{31.78}{}{1}
\resultdef{opaq6/syntheagle4s_C_opaq6_holesLik_3cam}{mid_ssim}{0.986}{}{1}
\resultdef{opaq6/syntheagle4s_C_opaq6_holesLik_3cam}{n_dynamic}{15529}{}{1}
\resultdef{opaq6/syntheagle4s_C_opaq6_holesLik_3cam}{n_static}{356377}{}{1}
\resultdef{opaq6/syntheagle4s_C_opaq6_holesLik_3cam}{psnr}{32.82}{}{1}
\resultdef{opaq6/syntheagle4s_C_opaq6_holesLik_3cam}{ssim}{0.989}{}{1}
\resultdef{opaq6/syntheagle4s_C_opaq6_holesLik_3cam}{train_minutes}{27}{}{1}
\resultdef{ours/bird_C}{iter_ms_p50}{224}{3}{2}
\resultdef{ours/bird_C}{iter_ms_p95}{271}{7}{2}
\resultdef{ours/bird_C}{lpips}{0.055}{0.002}{2}
\resultdef{ours/bird_C}{mask_lpips}{0.120}{0.002}{2}
\resultdef{ours/bird_C}{mask_psnr}{26.22}{0.08}{2}
\resultdef{ours/bird_C}{mask_ssim}{0.746}{0.002}{2}
\resultdef{ours/bird_C}{mid_lpips}{0.064}{0.001}{2}
\resultdef{ours/bird_C}{mid_mask_lpips}{0.146}{0.001}{2}
\resultdef{ours/bird_C}{mid_mask_psnr}{24.99}{0.01}{2}
\resultdef{ours/bird_C}{mid_mask_ssim}{0.727}{0.000}{2}
\resultdef{ours/bird_C}{mid_psnr}{32.18}{0.03}{2}
\resultdef{ours/bird_C}{mid_ssim}{0.897}{0.000}{2}
\resultdef{ours/bird_C}{n_dynamic}{56336}{19552}{2}
\resultdef{ours/bird_C}{n_static}{57872}{5874}{2}
\resultdef{ours/bird_C}{psnr}{33.11}{0.08}{2}
\resultdef{ours/bird_C}{sensor_c_neg}{0.105}{0.000}{2}
\resultdef{ours/bird_C}{sensor_c_pos}{0.103}{0.000}{2}
\resultdef{ours/bird_C}{sensor_warp_max_dev}{0.249}{0.000}{2}
\resultdef{ours/bird_C}{ssim}{0.900}{0.000}{2}
\resultdef{ours/bird_C}{train_minutes}{98}{2}{2}
\resultdef{ours/bird_D}{iter_ms_p50}{160}{}{1}
\resultdef{ours/bird_D}{iter_ms_p95}{203}{}{1}
\resultdef{ours/bird_D}{lpips}{0.081}{}{1}
\resultdef{ours/bird_D}{mask_lpips}{0.183}{}{1}
\resultdef{ours/bird_D}{mask_psnr}{23.69}{}{1}
\resultdef{ours/bird_D}{mask_ssim}{0.708}{}{1}
\resultdef{ours/bird_D}{mid_lpips}{0.097}{}{1}
\resultdef{ours/bird_D}{mid_mask_lpips}{0.213}{}{1}
\resultdef{ours/bird_D}{mid_mask_psnr}{23.33}{}{1}
\resultdef{ours/bird_D}{mid_mask_ssim}{0.714}{}{1}
\resultdef{ours/bird_D}{mid_psnr}{29.24}{}{1}
\resultdef{ours/bird_D}{mid_ssim}{0.875}{}{1}
\resultdef{ours/bird_D}{n_dynamic}{72383}{}{1}
\resultdef{ours/bird_D}{n_static}{130565}{}{1}
\resultdef{ours/bird_D}{psnr}{30.12}{}{1}
\resultdef{ours/bird_D}{sensor_c_neg}{0.142}{}{1}
\resultdef{ours/bird_D}{sensor_c_pos}{0.142}{}{1}
\resultdef{ours/bird_D}{sensor_warp_max_dev}{0.062}{}{1}
\resultdef{ours/bird_D}{ssim}{0.880}{}{1}
\resultdef{ours/bird_D}{train_minutes}{63}{}{1}
\resultdef{ours/excavator_C}{iter_ms_p50}{257}{2}{2}
\resultdef{ours/excavator_C}{iter_ms_p95}{297}{2}{2}
\resultdef{ours/excavator_C}{lpips}{0.068}{0.006}{2}
\resultdef{ours/excavator_C}{mask_lpips}{0.098}{0.006}{2}
\resultdef{ours/excavator_C}{mask_psnr}{26.89}{0.26}{2}
\resultdef{ours/excavator_C}{mask_ssim}{0.815}{0.005}{2}
\resultdef{ours/excavator_C}{mid_lpips}{0.077}{0.003}{2}
\resultdef{ours/excavator_C}{mid_mask_lpips}{0.113}{0.002}{2}
\resultdef{ours/excavator_C}{mid_mask_psnr}{25.87}{0.06}{2}
\resultdef{ours/excavator_C}{mid_mask_ssim}{0.799}{0.002}{2}
\resultdef{ours/excavator_C}{mid_psnr}{31.18}{0.21}{2}
\resultdef{ours/excavator_C}{mid_ssim}{0.919}{0.001}{2}
\resultdef{ours/excavator_C}{n_dynamic}{22058}{6481}{2}
\resultdef{ours/excavator_C}{n_static}{68725}{2799}{2}
\resultdef{ours/excavator_C}{psnr}{32.12}{0.38}{2}
\resultdef{ours/excavator_C}{sensor_c_neg}{0.127}{0.000}{2}
\resultdef{ours/excavator_C}{sensor_c_pos}{0.123}{0.000}{2}
\resultdef{ours/excavator_C}{sensor_warp_max_dev}{0.259}{0.003}{2}
\resultdef{ours/excavator_C}{ssim}{0.924}{0.002}{2}
\resultdef{ours/excavator_C}{train_minutes}{110}{1}{2}
\resultdef{ours/excavator_D}{iter_ms_p50}{245}{0}{2}
\resultdef{ours/excavator_D}{iter_ms_p95}{287}{1}{2}
\resultdef{ours/excavator_D}{lpips}{0.099}{0.003}{2}
\resultdef{ours/excavator_D}{mask_lpips}{0.144}{0.003}{2}
\resultdef{ours/excavator_D}{mask_psnr}{24.52}{0.02}{2}
\resultdef{ours/excavator_D}{mask_ssim}{0.758}{0.002}{2}
\resultdef{ours/excavator_D}{mid_lpips}{0.126}{0.004}{2}
\resultdef{ours/excavator_D}{mid_mask_lpips}{0.180}{0.002}{2}
\resultdef{ours/excavator_D}{mid_mask_psnr}{23.06}{0.00}{2}
\resultdef{ours/excavator_D}{mid_mask_ssim}{0.732}{0.005}{2}
\resultdef{ours/excavator_D}{mid_psnr}{28.13}{0.05}{2}
\resultdef{ours/excavator_D}{mid_ssim}{0.885}{0.003}{2}
\resultdef{ours/excavator_D}{n_dynamic}{25922}{1904}{2}
\resultdef{ours/excavator_D}{n_static}{82352}{943}{2}
\resultdef{ours/excavator_D}{psnr}{29.63}{0.03}{2}
\resultdef{ours/excavator_D}{sensor_c_neg}{0.120}{0.000}{2}
\resultdef{ours/excavator_D}{sensor_c_pos}{0.117}{0.000}{2}
\resultdef{ours/excavator_D}{sensor_warp_max_dev}{0.281}{0.001}{2}
\resultdef{ours/excavator_D}{ssim}{0.897}{0.002}{2}
\resultdef{ours/excavator_D}{train_minutes}{105}{0}{2}
\resultdef{ours/jeep_posefix_C}{iter_ms_p50}{228}{1}{2}
\resultdef{ours/jeep_posefix_C}{iter_ms_p95}{272}{1}{2}
\resultdef{ours/jeep_posefix_C}{lpips}{0.045}{0.001}{2}
\resultdef{ours/jeep_posefix_C}{mask_lpips}{0.091}{0.002}{2}
\resultdef{ours/jeep_posefix_C}{mask_psnr}{26.50}{0.11}{2}
\resultdef{ours/jeep_posefix_C}{mask_ssim}{0.770}{0.002}{2}
\resultdef{ours/jeep_posefix_C}{mid_lpips}{0.047}{0.000}{2}
\resultdef{ours/jeep_posefix_C}{mid_mask_lpips}{0.098}{0.002}{2}
\resultdef{ours/jeep_posefix_C}{mid_mask_psnr}{26.02}{0.03}{2}
\resultdef{ours/jeep_posefix_C}{mid_mask_ssim}{0.756}{0.001}{2}
\resultdef{ours/jeep_posefix_C}{mid_psnr}{31.31}{0.01}{2}
\resultdef{ours/jeep_posefix_C}{mid_ssim}{0.888}{0.000}{2}
\resultdef{ours/jeep_posefix_C}{n_dynamic}{29291}{7845}{2}
\resultdef{ours/jeep_posefix_C}{n_static}{69146}{678}{2}
\resultdef{ours/jeep_posefix_C}{psnr}{31.75}{0.05}{2}
\resultdef{ours/jeep_posefix_C}{sensor_c_neg}{0.109}{0.001}{2}
\resultdef{ours/jeep_posefix_C}{sensor_c_pos}{0.108}{0.001}{2}
\resultdef{ours/jeep_posefix_C}{sensor_warp_max_dev}{0.255}{0.002}{2}
\resultdef{ours/jeep_posefix_C}{ssim}{0.892}{0.000}{2}
\resultdef{ours/jeep_posefix_C}{train_minutes}{100}{0}{2}
\resultdef{ours/jeep_posefix_D}{iter_ms_p50}{204}{}{1}
\resultdef{ours/jeep_posefix_D}{iter_ms_p95}{244}{}{1}
\resultdef{ours/jeep_posefix_D}{lpips}{0.063}{}{1}
\resultdef{ours/jeep_posefix_D}{mask_lpips}{0.149}{}{1}
\resultdef{ours/jeep_posefix_D}{mask_psnr}{23.57}{}{1}
\resultdef{ours/jeep_posefix_D}{mask_ssim}{0.663}{}{1}
\resultdef{ours/jeep_posefix_D}{mid_lpips}{0.075}{}{1}
\resultdef{ours/jeep_posefix_D}{mid_mask_lpips}{0.179}{}{1}
\resultdef{ours/jeep_posefix_D}{mid_mask_psnr}{22.48}{}{1}
\resultdef{ours/jeep_posefix_D}{mid_mask_ssim}{0.626}{}{1}
\resultdef{ours/jeep_posefix_D}{mid_psnr}{27.93}{}{1}
\resultdef{ours/jeep_posefix_D}{mid_ssim}{0.848}{}{1}
\resultdef{ours/jeep_posefix_D}{n_dynamic}{42077}{}{1}
\resultdef{ours/jeep_posefix_D}{n_static}{115054}{}{1}
\resultdef{ours/jeep_posefix_D}{psnr}{29.06}{}{1}
\resultdef{ours/jeep_posefix_D}{sensor_c_neg}{0.101}{}{1}
\resultdef{ours/jeep_posefix_D}{sensor_c_pos}{0.101}{}{1}
\resultdef{ours/jeep_posefix_D}{sensor_warp_max_dev}{0.289}{}{1}
\resultdef{ours/jeep_posefix_D}{ssim}{0.860}{}{1}
\resultdef{ours/jeep_posefix_D}{train_minutes}{88}{}{1}
\resultdef{ours/sunflower_C}{iter_ms_p50}{246}{112}{2}
\resultdef{ours/sunflower_C}{iter_ms_p95}{377}{247}{2}
\resultdef{ours/sunflower_C}{lpips}{0.041}{0.001}{2}
\resultdef{ours/sunflower_C}{mask_lpips}{0.063}{0.004}{2}
\resultdef{ours/sunflower_C}{mask_psnr}{24.87}{0.10}{2}
\resultdef{ours/sunflower_C}{mask_ssim}{0.783}{0.004}{2}
\resultdef{ours/sunflower_C}{mid_lpips}{0.048}{0.001}{2}
\resultdef{ours/sunflower_C}{mid_mask_lpips}{0.080}{0.003}{2}
\resultdef{ours/sunflower_C}{mid_mask_psnr}{23.32}{0.18}{2}
\resultdef{ours/sunflower_C}{mid_mask_ssim}{0.760}{0.005}{2}
\resultdef{ours/sunflower_C}{mid_psnr}{29.92}{0.09}{2}
\resultdef{ours/sunflower_C}{mid_ssim}{0.893}{0.001}{2}
\resultdef{ours/sunflower_C}{n_dynamic}{12594}{575}{2}
\resultdef{ours/sunflower_C}{n_static}{117672}{1266}{2}
\resultdef{ours/sunflower_C}{psnr}{30.72}{0.03}{2}
\resultdef{ours/sunflower_C}{sensor_c_neg}{0.115}{0.001}{2}
\resultdef{ours/sunflower_C}{sensor_c_pos}{0.115}{0.001}{2}
\resultdef{ours/sunflower_C}{sensor_warp_max_dev}{0.239}{0.000}{2}
\resultdef{ours/sunflower_C}{ssim}{0.897}{0.000}{2}
\resultdef{ours/sunflower_C}{train_minutes}{117}{59}{2}
\resultdef{ours/sunflower_D}{iter_ms_p50}{345}{145}{2}
\resultdef{ours/sunflower_D}{iter_ms_p95}{547}{369}{2}
\resultdef{ours/sunflower_D}{lpips}{0.097}{0.002}{2}
\resultdef{ours/sunflower_D}{mask_lpips}{0.191}{0.002}{2}
\resultdef{ours/sunflower_D}{mask_psnr}{19.83}{0.02}{2}
\resultdef{ours/sunflower_D}{mask_ssim}{0.676}{0.003}{2}
\resultdef{ours/sunflower_D}{mid_lpips}{0.111}{0.000}{2}
\resultdef{ours/sunflower_D}{mid_mask_lpips}{0.216}{0.002}{2}
\resultdef{ours/sunflower_D}{mid_mask_psnr}{19.17}{0.18}{2}
\resultdef{ours/sunflower_D}{mid_mask_ssim}{0.665}{0.001}{2}
\resultdef{ours/sunflower_D}{mid_psnr}{26.39}{0.07}{2}
\resultdef{ours/sunflower_D}{mid_ssim}{0.862}{0.001}{2}
\resultdef{ours/sunflower_D}{n_dynamic}{5784}{448}{2}
\resultdef{ours/sunflower_D}{n_static}{141322}{2003}{2}
\resultdef{ours/sunflower_D}{psnr}{27.01}{0.00}{2}
\resultdef{ours/sunflower_D}{sensor_c_neg}{0.107}{0.000}{2}
\resultdef{ours/sunflower_D}{sensor_c_pos}{0.107}{0.000}{2}
\resultdef{ours/sunflower_D}{sensor_warp_max_dev}{0.273}{0.005}{2}
\resultdef{ours/sunflower_D}{ssim}{0.868}{0.001}{2}
\resultdef{ours/sunflower_D}{train_minutes}{160}{76}{2}
\resultdef{perscene/bird_C_ps_D4}{iter_ms_p50}{171}{}{1}
\resultdef{perscene/bird_C_ps_D4}{iter_ms_p95}{205}{}{1}
\resultdef{perscene/bird_C_ps_D4}{lpips}{0.058}{}{1}
\resultdef{perscene/bird_C_ps_D4}{mask_lpips}{0.122}{}{1}
\resultdef{perscene/bird_C_ps_D4}{mask_psnr}{25.86}{}{1}
\resultdef{perscene/bird_C_ps_D4}{mask_ssim}{0.737}{}{1}
\resultdef{perscene/bird_C_ps_D4}{mid_lpips}{0.067}{}{1}
\resultdef{perscene/bird_C_ps_D4}{mid_mask_lpips}{0.149}{}{1}
\resultdef{perscene/bird_C_ps_D4}{mid_mask_psnr}{24.41}{}{1}
\resultdef{perscene/bird_C_ps_D4}{mid_mask_ssim}{0.713}{}{1}
\resultdef{perscene/bird_C_ps_D4}{mid_psnr}{31.53}{}{1}
\resultdef{perscene/bird_C_ps_D4}{mid_ssim}{0.893}{}{1}
\resultdef{perscene/bird_C_ps_D4}{n_dynamic}{60084}{}{1}
\resultdef{perscene/bird_C_ps_D4}{n_static}{65535}{}{1}
\resultdef{perscene/bird_C_ps_D4}{psnr}{32.66}{}{1}
\resultdef{perscene/bird_C_ps_D4}{sensor_c_neg}{0.104}{}{1}
\resultdef{perscene/bird_C_ps_D4}{sensor_c_pos}{0.102}{}{1}
\resultdef{perscene/bird_C_ps_D4}{sensor_warp_max_dev}{0.253}{}{1}
\resultdef{perscene/bird_C_ps_D4}{ssim}{0.898}{}{1}
\resultdef{perscene/bird_C_ps_D4}{train_minutes}{75}{}{1}
\resultdef{perscene/bird_C_ps_D4all}{iter_ms_p50}{175}{}{1}
\resultdef{perscene/bird_C_ps_D4all}{iter_ms_p95}{211}{}{1}
\resultdef{perscene/bird_C_ps_D4all}{lpips}{0.056}{}{1}
\resultdef{perscene/bird_C_ps_D4all}{mask_lpips}{0.119}{}{1}
\resultdef{perscene/bird_C_ps_D4all}{mask_psnr}{25.96}{}{1}
\resultdef{perscene/bird_C_ps_D4all}{mask_ssim}{0.738}{}{1}
\resultdef{perscene/bird_C_ps_D4all}{mid_lpips}{0.065}{}{1}
\resultdef{perscene/bird_C_ps_D4all}{mid_mask_lpips}{0.147}{}{1}
\resultdef{perscene/bird_C_ps_D4all}{mid_mask_psnr}{24.40}{}{1}
\resultdef{perscene/bird_C_ps_D4all}{mid_mask_ssim}{0.713}{}{1}
\resultdef{perscene/bird_C_ps_D4all}{mid_psnr}{31.62}{}{1}
\resultdef{perscene/bird_C_ps_D4all}{mid_ssim}{0.893}{}{1}
\resultdef{perscene/bird_C_ps_D4all}{n_dynamic}{49280}{}{1}
\resultdef{perscene/bird_C_ps_D4all}{n_static}{78469}{}{1}
\resultdef{perscene/bird_C_ps_D4all}{psnr}{32.78}{}{1}
\resultdef{perscene/bird_C_ps_D4all}{sensor_c_neg}{0.104}{}{1}
\resultdef{perscene/bird_C_ps_D4all}{sensor_c_pos}{0.102}{}{1}
\resultdef{perscene/bird_C_ps_D4all}{sensor_warp_max_dev}{0.252}{}{1}
\resultdef{perscene/bird_C_ps_D4all}{ssim}{0.898}{}{1}
\resultdef{perscene/bird_C_ps_D4all}{train_minutes}{77}{}{1}
\resultdef{perscene/bird_C_ps_S}{iter_ms_p50}{223}{}{1}
\resultdef{perscene/bird_C_ps_S}{iter_ms_p95}{269}{}{1}
\resultdef{perscene/bird_C_ps_S}{lpips}{0.057}{}{1}
\resultdef{perscene/bird_C_ps_S}{mask_lpips}{0.123}{}{1}
\resultdef{perscene/bird_C_ps_S}{mask_psnr}{25.95}{}{1}
\resultdef{perscene/bird_C_ps_S}{mask_ssim}{0.740}{}{1}
\resultdef{perscene/bird_C_ps_S}{mid_lpips}{0.065}{}{1}
\resultdef{perscene/bird_C_ps_S}{mid_mask_lpips}{0.148}{}{1}
\resultdef{perscene/bird_C_ps_S}{mid_mask_psnr}{24.47}{}{1}
\resultdef{perscene/bird_C_ps_S}{mid_mask_ssim}{0.714}{}{1}
\resultdef{perscene/bird_C_ps_S}{mid_psnr}{31.67}{}{1}
\resultdef{perscene/bird_C_ps_S}{mid_ssim}{0.894}{}{1}
\resultdef{perscene/bird_C_ps_S}{n_dynamic}{45332}{}{1}
\resultdef{perscene/bird_C_ps_S}{n_static}{66558}{}{1}
\resultdef{perscene/bird_C_ps_S}{psnr}{32.80}{}{1}
\resultdef{perscene/bird_C_ps_S}{sensor_c_neg}{0.104}{}{1}
\resultdef{perscene/bird_C_ps_S}{sensor_c_pos}{0.102}{}{1}
\resultdef{perscene/bird_C_ps_S}{sensor_warp_max_dev}{0.253}{}{1}
\resultdef{perscene/bird_C_ps_S}{ssim}{0.898}{}{1}
\resultdef{perscene/bird_C_ps_S}{train_minutes}{98}{}{1}
\resultdef{perscene/bird_C_ps_Srep}{iter_ms_p50}{168}{}{1}
\resultdef{perscene/bird_C_ps_Srep}{iter_ms_p95}{203}{}{1}
\resultdef{perscene/bird_C_ps_Srep}{lpips}{0.060}{}{1}
\resultdef{perscene/bird_C_ps_Srep}{mask_lpips}{0.127}{}{1}
\resultdef{perscene/bird_C_ps_Srep}{mask_psnr}{25.77}{}{1}
\resultdef{perscene/bird_C_ps_Srep}{mask_ssim}{0.739}{}{1}
\resultdef{perscene/bird_C_ps_Srep}{mid_lpips}{0.069}{}{1}
\resultdef{perscene/bird_C_ps_Srep}{mid_mask_lpips}{0.153}{}{1}
\resultdef{perscene/bird_C_ps_Srep}{mid_mask_psnr}{24.37}{}{1}
\resultdef{perscene/bird_C_ps_Srep}{mid_mask_ssim}{0.716}{}{1}
\resultdef{perscene/bird_C_ps_Srep}{mid_psnr}{31.51}{}{1}
\resultdef{perscene/bird_C_ps_Srep}{mid_ssim}{0.893}{}{1}
\resultdef{perscene/bird_C_ps_Srep}{n_dynamic}{42134}{}{1}
\resultdef{perscene/bird_C_ps_Srep}{n_static}{85726}{}{1}
\resultdef{perscene/bird_C_ps_Srep}{psnr}{32.59}{}{1}
\resultdef{perscene/bird_C_ps_Srep}{sensor_c_neg}{0.104}{}{1}
\resultdef{perscene/bird_C_ps_Srep}{sensor_c_pos}{0.102}{}{1}
\resultdef{perscene/bird_C_ps_Srep}{sensor_warp_max_dev}{0.254}{}{1}
\resultdef{perscene/bird_C_ps_Srep}{ssim}{0.898}{}{1}
\resultdef{perscene/bird_C_ps_Srep}{train_minutes}{74}{}{1}
\resultdef{perscene/bird_C_ps_b128}{iter_ms_p50}{168}{}{1}
\resultdef{perscene/bird_C_ps_b128}{iter_ms_p95}{202}{}{1}
\resultdef{perscene/bird_C_ps_b128}{lpips}{0.057}{}{1}
\resultdef{perscene/bird_C_ps_b128}{mask_lpips}{0.119}{}{1}
\resultdef{perscene/bird_C_ps_b128}{mask_psnr}{26.12}{}{1}
\resultdef{perscene/bird_C_ps_b128}{mask_ssim}{0.742}{}{1}
\resultdef{perscene/bird_C_ps_b128}{mid_lpips}{0.065}{}{1}
\resultdef{perscene/bird_C_ps_b128}{mid_mask_lpips}{0.145}{}{1}
\resultdef{perscene/bird_C_ps_b128}{mid_mask_psnr}{24.54}{}{1}
\resultdef{perscene/bird_C_ps_b128}{mid_mask_ssim}{0.716}{}{1}
\resultdef{perscene/bird_C_ps_b128}{mid_psnr}{31.63}{}{1}
\resultdef{perscene/bird_C_ps_b128}{mid_ssim}{0.893}{}{1}
\resultdef{perscene/bird_C_ps_b128}{n_dynamic}{44965}{}{1}
\resultdef{perscene/bird_C_ps_b128}{n_static}{69316}{}{1}
\resultdef{perscene/bird_C_ps_b128}{psnr}{32.80}{}{1}
\resultdef{perscene/bird_C_ps_b128}{sensor_c_neg}{0.104}{}{1}
\resultdef{perscene/bird_C_ps_b128}{sensor_c_pos}{0.102}{}{1}
\resultdef{perscene/bird_C_ps_b128}{sensor_warp_max_dev}{0.252}{}{1}
\resultdef{perscene/bird_C_ps_b128}{ssim}{0.898}{}{1}
\resultdef{perscene/bird_C_ps_b128}{train_minutes}{74}{}{1}
\resultdef{perscene/bird_C_ps_conf}{iter_ms_p50}{229}{}{1}
\resultdef{perscene/bird_C_ps_conf}{iter_ms_p95}{281}{}{1}
\resultdef{perscene/bird_C_ps_conf}{lpips}{0.058}{}{1}
\resultdef{perscene/bird_C_ps_conf}{mask_lpips}{0.121}{}{1}
\resultdef{perscene/bird_C_ps_conf}{mask_psnr}{25.98}{}{1}
\resultdef{perscene/bird_C_ps_conf}{mask_ssim}{0.740}{}{1}
\resultdef{perscene/bird_C_ps_conf}{mid_lpips}{0.068}{}{1}
\resultdef{perscene/bird_C_ps_conf}{mid_mask_lpips}{0.145}{}{1}
\resultdef{perscene/bird_C_ps_conf}{mid_mask_psnr}{24.52}{}{1}
\resultdef{perscene/bird_C_ps_conf}{mid_mask_ssim}{0.716}{}{1}
\resultdef{perscene/bird_C_ps_conf}{mid_psnr}{31.62}{}{1}
\resultdef{perscene/bird_C_ps_conf}{mid_ssim}{0.893}{}{1}
\resultdef{perscene/bird_C_ps_conf}{n_dynamic}{53343}{}{1}
\resultdef{perscene/bird_C_ps_conf}{n_static}{65903}{}{1}
\resultdef{perscene/bird_C_ps_conf}{psnr}{32.71}{}{1}
\resultdef{perscene/bird_C_ps_conf}{sensor_c_neg}{0.104}{}{1}
\resultdef{perscene/bird_C_ps_conf}{sensor_c_pos}{0.102}{}{1}
\resultdef{perscene/bird_C_ps_conf}{sensor_warp_max_dev}{0.252}{}{1}
\resultdef{perscene/bird_C_ps_conf}{ssim}{0.898}{}{1}
\resultdef{perscene/bird_C_ps_conf}{train_minutes}{101}{}{1}
\resultdef{perscene/bird_C_ps_evs3k}{iter_ms_p50}{170}{}{1}
\resultdef{perscene/bird_C_ps_evs3k}{iter_ms_p95}{204}{}{1}
\resultdef{perscene/bird_C_ps_evs3k}{lpips}{0.057}{}{1}
\resultdef{perscene/bird_C_ps_evs3k}{mask_lpips}{0.120}{}{1}
\resultdef{perscene/bird_C_ps_evs3k}{mask_psnr}{26.03}{}{1}
\resultdef{perscene/bird_C_ps_evs3k}{mask_ssim}{0.740}{}{1}
\resultdef{perscene/bird_C_ps_evs3k}{mid_lpips}{0.065}{}{1}
\resultdef{perscene/bird_C_ps_evs3k}{mid_mask_lpips}{0.144}{}{1}
\resultdef{perscene/bird_C_ps_evs3k}{mid_mask_psnr}{24.67}{}{1}
\resultdef{perscene/bird_C_ps_evs3k}{mid_mask_ssim}{0.715}{}{1}
\resultdef{perscene/bird_C_ps_evs3k}{mid_psnr}{31.76}{}{1}
\resultdef{perscene/bird_C_ps_evs3k}{mid_ssim}{0.894}{}{1}
\resultdef{perscene/bird_C_ps_evs3k}{n_dynamic}{49641}{}{1}
\resultdef{perscene/bird_C_ps_evs3k}{n_static}{65683}{}{1}
\resultdef{perscene/bird_C_ps_evs3k}{psnr}{32.79}{}{1}
\resultdef{perscene/bird_C_ps_evs3k}{sensor_c_neg}{0.104}{}{1}
\resultdef{perscene/bird_C_ps_evs3k}{sensor_c_pos}{0.102}{}{1}
\resultdef{perscene/bird_C_ps_evs3k}{sensor_warp_max_dev}{0.256}{}{1}
\resultdef{perscene/bird_C_ps_evs3k}{ssim}{0.898}{}{1}
\resultdef{perscene/bird_C_ps_evs3k}{train_minutes}{79}{}{1}
\resultdef{perscene/bird_C_ps_evs8k}{iter_ms_p50}{164}{}{1}
\resultdef{perscene/bird_C_ps_evs8k}{iter_ms_p95}{199}{}{1}
\resultdef{perscene/bird_C_ps_evs8k}{lpips}{0.059}{}{1}
\resultdef{perscene/bird_C_ps_evs8k}{mask_lpips}{0.130}{}{1}
\resultdef{perscene/bird_C_ps_evs8k}{mask_psnr}{25.38}{}{1}
\resultdef{perscene/bird_C_ps_evs8k}{mask_ssim}{0.732}{}{1}
\resultdef{perscene/bird_C_ps_evs8k}{mid_lpips}{0.069}{}{1}
\resultdef{perscene/bird_C_ps_evs8k}{mid_mask_lpips}{0.158}{}{1}
\resultdef{perscene/bird_C_ps_evs8k}{mid_mask_psnr}{23.90}{}{1}
\resultdef{perscene/bird_C_ps_evs8k}{mid_mask_ssim}{0.706}{}{1}
\resultdef{perscene/bird_C_ps_evs8k}{mid_psnr}{31.29}{}{1}
\resultdef{perscene/bird_C_ps_evs8k}{mid_ssim}{0.892}{}{1}
\resultdef{perscene/bird_C_ps_evs8k}{n_dynamic}{38645}{}{1}
\resultdef{perscene/bird_C_ps_evs8k}{n_static}{62273}{}{1}
\resultdef{perscene/bird_C_ps_evs8k}{psnr}{32.42}{}{1}
\resultdef{perscene/bird_C_ps_evs8k}{sensor_c_neg}{0.104}{}{1}
\resultdef{perscene/bird_C_ps_evs8k}{sensor_c_pos}{0.101}{}{1}
\resultdef{perscene/bird_C_ps_evs8k}{sensor_warp_max_dev}{0.257}{}{1}
\resultdef{perscene/bird_C_ps_evs8k}{ssim}{0.897}{}{1}
\resultdef{perscene/bird_C_ps_evs8k}{train_minutes}{65}{}{1}
\resultdef{perscene/bird_C_ps_knot033}{iter_ms_p50}{167}{}{1}
\resultdef{perscene/bird_C_ps_knot033}{iter_ms_p95}{201}{}{1}
\resultdef{perscene/bird_C_ps_knot033}{lpips}{0.059}{}{1}
\resultdef{perscene/bird_C_ps_knot033}{mask_lpips}{0.127}{}{1}
\resultdef{perscene/bird_C_ps_knot033}{mask_psnr}{25.73}{}{1}
\resultdef{perscene/bird_C_ps_knot033}{mask_ssim}{0.734}{}{1}
\resultdef{perscene/bird_C_ps_knot033}{mid_lpips}{0.067}{}{1}
\resultdef{perscene/bird_C_ps_knot033}{mid_mask_lpips}{0.152}{}{1}
\resultdef{perscene/bird_C_ps_knot033}{mid_mask_psnr}{24.29}{}{1}
\resultdef{perscene/bird_C_ps_knot033}{mid_mask_ssim}{0.709}{}{1}
\resultdef{perscene/bird_C_ps_knot033}{mid_psnr}{31.46}{}{1}
\resultdef{perscene/bird_C_ps_knot033}{mid_ssim}{0.892}{}{1}
\resultdef{perscene/bird_C_ps_knot033}{n_dynamic}{39935}{}{1}
\resultdef{perscene/bird_C_ps_knot033}{n_static}{58976}{}{1}
\resultdef{perscene/bird_C_ps_knot033}{psnr}{32.54}{}{1}
\resultdef{perscene/bird_C_ps_knot033}{sensor_c_neg}{0.104}{}{1}
\resultdef{perscene/bird_C_ps_knot033}{sensor_c_pos}{0.102}{}{1}
\resultdef{perscene/bird_C_ps_knot033}{sensor_warp_max_dev}{0.252}{}{1}
\resultdef{perscene/bird_C_ps_knot033}{ssim}{0.897}{}{1}
\resultdef{perscene/bird_C_ps_knot033}{train_minutes}{73}{}{1}
\resultdef{perscene/bird_C_ps_knot100}{iter_ms_p50}{169}{}{1}
\resultdef{perscene/bird_C_ps_knot100}{iter_ms_p95}{206}{}{1}
\resultdef{perscene/bird_C_ps_knot100}{lpips}{0.059}{}{1}
\resultdef{perscene/bird_C_ps_knot100}{mask_lpips}{0.124}{}{1}
\resultdef{perscene/bird_C_ps_knot100}{mask_psnr}{25.88}{}{1}
\resultdef{perscene/bird_C_ps_knot100}{mask_ssim}{0.740}{}{1}
\resultdef{perscene/bird_C_ps_knot100}{mid_lpips}{0.067}{}{1}
\resultdef{perscene/bird_C_ps_knot100}{mid_mask_lpips}{0.147}{}{1}
\resultdef{perscene/bird_C_ps_knot100}{mid_mask_psnr}{24.63}{}{1}
\resultdef{perscene/bird_C_ps_knot100}{mid_mask_ssim}{0.716}{}{1}
\resultdef{perscene/bird_C_ps_knot100}{mid_psnr}{31.73}{}{1}
\resultdef{perscene/bird_C_ps_knot100}{mid_ssim}{0.893}{}{1}
\resultdef{perscene/bird_C_ps_knot100}{n_dynamic}{48677}{}{1}
\resultdef{perscene/bird_C_ps_knot100}{n_static}{80925}{}{1}
\resultdef{perscene/bird_C_ps_knot100}{psnr}{32.72}{}{1}
\resultdef{perscene/bird_C_ps_knot100}{sensor_c_neg}{0.104}{}{1}
\resultdef{perscene/bird_C_ps_knot100}{sensor_c_pos}{0.102}{}{1}
\resultdef{perscene/bird_C_ps_knot100}{sensor_warp_max_dev}{0.255}{}{1}
\resultdef{perscene/bird_C_ps_knot100}{ssim}{0.898}{}{1}
\resultdef{perscene/bird_C_ps_knot100}{train_minutes}{75}{}{1}
\resultdef{perscene/excavator_C_ps_D4}{iter_ms_p50}{239}{}{1}
\resultdef{perscene/excavator_C_ps_D4}{iter_ms_p95}{275}{}{1}
\resultdef{perscene/excavator_C_ps_D4}{lpips}{0.073}{}{1}
\resultdef{perscene/excavator_C_ps_D4}{mask_lpips}{0.101}{}{1}
\resultdef{perscene/excavator_C_ps_D4}{mask_psnr}{27.10}{}{1}
\resultdef{perscene/excavator_C_ps_D4}{mask_ssim}{0.810}{}{1}
\resultdef{perscene/excavator_C_ps_D4}{mid_lpips}{0.085}{}{1}
\resultdef{perscene/excavator_C_ps_D4}{mid_mask_lpips}{0.122}{}{1}
\resultdef{perscene/excavator_C_ps_D4}{mid_mask_psnr}{25.81}{}{1}
\resultdef{perscene/excavator_C_ps_D4}{mid_mask_ssim}{0.787}{}{1}
\resultdef{perscene/excavator_C_ps_D4}{mid_psnr}{31.06}{}{1}
\resultdef{perscene/excavator_C_ps_D4}{mid_ssim}{0.911}{}{1}
\resultdef{perscene/excavator_C_ps_D4}{n_dynamic}{45535}{}{1}
\resultdef{perscene/excavator_C_ps_D4}{n_static}{48774}{}{1}
\resultdef{perscene/excavator_C_ps_D4}{psnr}{32.20}{}{1}
\resultdef{perscene/excavator_C_ps_D4}{sensor_c_neg}{0.130}{}{1}
\resultdef{perscene/excavator_C_ps_D4}{sensor_c_pos}{0.126}{}{1}
\resultdef{perscene/excavator_C_ps_D4}{sensor_warp_max_dev}{0.249}{}{1}
\resultdef{perscene/excavator_C_ps_D4}{ssim}{0.919}{}{1}
\resultdef{perscene/excavator_C_ps_D4}{train_minutes}{103}{}{1}
\resultdef{perscene/excavator_C_ps_D4all}{iter_ms_p50}{237}{}{1}
\resultdef{perscene/excavator_C_ps_D4all}{iter_ms_p95}{274}{}{1}
\resultdef{perscene/excavator_C_ps_D4all}{lpips}{0.076}{}{1}
\resultdef{perscene/excavator_C_ps_D4all}{mask_lpips}{0.105}{}{1}
\resultdef{perscene/excavator_C_ps_D4all}{mask_psnr}{26.89}{}{1}
\resultdef{perscene/excavator_C_ps_D4all}{mask_ssim}{0.808}{}{1}
\resultdef{perscene/excavator_C_ps_D4all}{mid_lpips}{0.091}{}{1}
\resultdef{perscene/excavator_C_ps_D4all}{mid_mask_lpips}{0.127}{}{1}
\resultdef{perscene/excavator_C_ps_D4all}{mid_mask_psnr}{25.67}{}{1}
\resultdef{perscene/excavator_C_ps_D4all}{mid_mask_ssim}{0.785}{}{1}
\resultdef{perscene/excavator_C_ps_D4all}{mid_psnr}{30.75}{}{1}
\resultdef{perscene/excavator_C_ps_D4all}{mid_ssim}{0.909}{}{1}
\resultdef{perscene/excavator_C_ps_D4all}{n_dynamic}{47086}{}{1}
\resultdef{perscene/excavator_C_ps_D4all}{n_static}{55774}{}{1}
\resultdef{perscene/excavator_C_ps_D4all}{psnr}{31.87}{}{1}
\resultdef{perscene/excavator_C_ps_D4all}{sensor_c_neg}{0.130}{}{1}
\resultdef{perscene/excavator_C_ps_D4all}{sensor_c_pos}{0.126}{}{1}
\resultdef{perscene/excavator_C_ps_D4all}{sensor_warp_max_dev}{0.250}{}{1}
\resultdef{perscene/excavator_C_ps_D4all}{ssim}{0.917}{}{1}
\resultdef{perscene/excavator_C_ps_D4all}{train_minutes}{103}{}{1}
\resultdef{perscene/excavator_C_ps_S}{iter_ms_p50}{289}{}{1}
\resultdef{perscene/excavator_C_ps_S}{iter_ms_p95}{337}{}{1}
\resultdef{perscene/excavator_C_ps_S}{lpips}{0.078}{}{1}
\resultdef{perscene/excavator_C_ps_S}{mask_lpips}{0.106}{}{1}
\resultdef{perscene/excavator_C_ps_S}{mask_psnr}{26.97}{}{1}
\resultdef{perscene/excavator_C_ps_S}{mask_ssim}{0.808}{}{1}
\resultdef{perscene/excavator_C_ps_S}{mid_lpips}{0.091}{}{1}
\resultdef{perscene/excavator_C_ps_S}{mid_mask_lpips}{0.126}{}{1}
\resultdef{perscene/excavator_C_ps_S}{mid_mask_psnr}{25.73}{}{1}
\resultdef{perscene/excavator_C_ps_S}{mid_mask_ssim}{0.785}{}{1}
\resultdef{perscene/excavator_C_ps_S}{mid_psnr}{30.68}{}{1}
\resultdef{perscene/excavator_C_ps_S}{mid_ssim}{0.909}{}{1}
\resultdef{perscene/excavator_C_ps_S}{n_dynamic}{38802}{}{1}
\resultdef{perscene/excavator_C_ps_S}{n_static}{53619}{}{1}
\resultdef{perscene/excavator_C_ps_S}{psnr}{31.84}{}{1}
\resultdef{perscene/excavator_C_ps_S}{sensor_c_neg}{0.130}{}{1}
\resultdef{perscene/excavator_C_ps_S}{sensor_c_pos}{0.125}{}{1}
\resultdef{perscene/excavator_C_ps_S}{sensor_warp_max_dev}{0.251}{}{1}
\resultdef{perscene/excavator_C_ps_S}{ssim}{0.917}{}{1}
\resultdef{perscene/excavator_C_ps_S}{train_minutes}{125}{}{1}
\resultdef{perscene/excavator_C_ps_Srep}{iter_ms_p50}{237}{}{1}
\resultdef{perscene/excavator_C_ps_Srep}{iter_ms_p95}{272}{}{1}
\resultdef{perscene/excavator_C_ps_Srep}{lpips}{0.073}{}{1}
\resultdef{perscene/excavator_C_ps_Srep}{mask_lpips}{0.103}{}{1}
\resultdef{perscene/excavator_C_ps_Srep}{mask_psnr}{27.03}{}{1}
\resultdef{perscene/excavator_C_ps_Srep}{mask_ssim}{0.810}{}{1}
\resultdef{perscene/excavator_C_ps_Srep}{mid_lpips}{0.084}{}{1}
\resultdef{perscene/excavator_C_ps_Srep}{mid_mask_lpips}{0.123}{}{1}
\resultdef{perscene/excavator_C_ps_Srep}{mid_mask_psnr}{25.77}{}{1}
\resultdef{perscene/excavator_C_ps_Srep}{mid_mask_ssim}{0.787}{}{1}
\resultdef{perscene/excavator_C_ps_Srep}{mid_psnr}{31.05}{}{1}
\resultdef{perscene/excavator_C_ps_Srep}{mid_ssim}{0.913}{}{1}
\resultdef{perscene/excavator_C_ps_Srep}{n_dynamic}{46082}{}{1}
\resultdef{perscene/excavator_C_ps_Srep}{n_static}{48542}{}{1}
\resultdef{perscene/excavator_C_ps_Srep}{psnr}{32.15}{}{1}
\resultdef{perscene/excavator_C_ps_Srep}{sensor_c_neg}{0.129}{}{1}
\resultdef{perscene/excavator_C_ps_Srep}{sensor_c_pos}{0.125}{}{1}
\resultdef{perscene/excavator_C_ps_Srep}{sensor_warp_max_dev}{0.250}{}{1}
\resultdef{perscene/excavator_C_ps_Srep}{ssim}{0.920}{}{1}
\resultdef{perscene/excavator_C_ps_Srep}{train_minutes}{102}{}{1}
\resultdef{perscene/excavator_C_ps_b128}{iter_ms_p50}{234}{}{1}
\resultdef{perscene/excavator_C_ps_b128}{iter_ms_p95}{269}{}{1}
\resultdef{perscene/excavator_C_ps_b128}{lpips}{0.076}{}{1}
\resultdef{perscene/excavator_C_ps_b128}{mask_lpips}{0.106}{}{1}
\resultdef{perscene/excavator_C_ps_b128}{mask_psnr}{26.78}{}{1}
\resultdef{perscene/excavator_C_ps_b128}{mask_ssim}{0.806}{}{1}
\resultdef{perscene/excavator_C_ps_b128}{mid_lpips}{0.089}{}{1}
\resultdef{perscene/excavator_C_ps_b128}{mid_mask_lpips}{0.124}{}{1}
\resultdef{perscene/excavator_C_ps_b128}{mid_mask_psnr}{25.62}{}{1}
\resultdef{perscene/excavator_C_ps_b128}{mid_mask_ssim}{0.785}{}{1}
\resultdef{perscene/excavator_C_ps_b128}{mid_psnr}{30.72}{}{1}
\resultdef{perscene/excavator_C_ps_b128}{mid_ssim}{0.911}{}{1}
\resultdef{perscene/excavator_C_ps_b128}{n_dynamic}{46786}{}{1}
\resultdef{perscene/excavator_C_ps_b128}{n_static}{51223}{}{1}
\resultdef{perscene/excavator_C_ps_b128}{psnr}{31.85}{}{1}
\resultdef{perscene/excavator_C_ps_b128}{sensor_c_neg}{0.130}{}{1}
\resultdef{perscene/excavator_C_ps_b128}{sensor_c_pos}{0.126}{}{1}
\resultdef{perscene/excavator_C_ps_b128}{sensor_warp_max_dev}{0.249}{}{1}
\resultdef{perscene/excavator_C_ps_b128}{ssim}{0.918}{}{1}
\resultdef{perscene/excavator_C_ps_b128}{train_minutes}{101}{}{1}
\resultdef{perscene/excavator_C_ps_evs3k}{iter_ms_p50}{240}{}{1}
\resultdef{perscene/excavator_C_ps_evs3k}{iter_ms_p95}{276}{}{1}
\resultdef{perscene/excavator_C_ps_evs3k}{lpips}{0.076}{}{1}
\resultdef{perscene/excavator_C_ps_evs3k}{mask_lpips}{0.108}{}{1}
\resultdef{perscene/excavator_C_ps_evs3k}{mask_psnr}{26.85}{}{1}
\resultdef{perscene/excavator_C_ps_evs3k}{mask_ssim}{0.802}{}{1}
\resultdef{perscene/excavator_C_ps_evs3k}{mid_lpips}{0.087}{}{1}
\resultdef{perscene/excavator_C_ps_evs3k}{mid_mask_lpips}{0.127}{}{1}
\resultdef{perscene/excavator_C_ps_evs3k}{mid_mask_psnr}{25.66}{}{1}
\resultdef{perscene/excavator_C_ps_evs3k}{mid_mask_ssim}{0.779}{}{1}
\resultdef{perscene/excavator_C_ps_evs3k}{mid_psnr}{30.91}{}{1}
\resultdef{perscene/excavator_C_ps_evs3k}{mid_ssim}{0.910}{}{1}
\resultdef{perscene/excavator_C_ps_evs3k}{n_dynamic}{39155}{}{1}
\resultdef{perscene/excavator_C_ps_evs3k}{n_static}{50319}{}{1}
\resultdef{perscene/excavator_C_ps_evs3k}{psnr}{31.97}{}{1}
\resultdef{perscene/excavator_C_ps_evs3k}{sensor_c_neg}{0.129}{}{1}
\resultdef{perscene/excavator_C_ps_evs3k}{sensor_c_pos}{0.125}{}{1}
\resultdef{perscene/excavator_C_ps_evs3k}{sensor_warp_max_dev}{0.250}{}{1}
\resultdef{perscene/excavator_C_ps_evs3k}{ssim}{0.917}{}{1}
\resultdef{perscene/excavator_C_ps_evs3k}{train_minutes}{111}{}{1}
\resultdef{perscene/excavator_C_ps_evs8k}{iter_ms_p50}{232}{}{1}
\resultdef{perscene/excavator_C_ps_evs8k}{iter_ms_p95}{269}{}{1}
\resultdef{perscene/excavator_C_ps_evs8k}{lpips}{0.070}{}{1}
\resultdef{perscene/excavator_C_ps_evs8k}{mask_lpips}{0.099}{}{1}
\resultdef{perscene/excavator_C_ps_evs8k}{mask_psnr}{26.92}{}{1}
\resultdef{perscene/excavator_C_ps_evs8k}{mask_ssim}{0.809}{}{1}
\resultdef{perscene/excavator_C_ps_evs8k}{mid_lpips}{0.082}{}{1}
\resultdef{perscene/excavator_C_ps_evs8k}{mid_mask_lpips}{0.120}{}{1}
\resultdef{perscene/excavator_C_ps_evs8k}{mid_mask_psnr}{25.62}{}{1}
\resultdef{perscene/excavator_C_ps_evs8k}{mid_mask_ssim}{0.784}{}{1}
\resultdef{perscene/excavator_C_ps_evs8k}{mid_psnr}{30.96}{}{1}
\resultdef{perscene/excavator_C_ps_evs8k}{mid_ssim}{0.913}{}{1}
\resultdef{perscene/excavator_C_ps_evs8k}{n_dynamic}{41077}{}{1}
\resultdef{perscene/excavator_C_ps_evs8k}{n_static}{41271}{}{1}
\resultdef{perscene/excavator_C_ps_evs8k}{psnr}{32.14}{}{1}
\resultdef{perscene/excavator_C_ps_evs8k}{sensor_c_neg}{0.129}{}{1}
\resultdef{perscene/excavator_C_ps_evs8k}{sensor_c_pos}{0.125}{}{1}
\resultdef{perscene/excavator_C_ps_evs8k}{sensor_warp_max_dev}{0.252}{}{1}
\resultdef{perscene/excavator_C_ps_evs8k}{ssim}{0.920}{}{1}
\resultdef{perscene/excavator_C_ps_evs8k}{train_minutes}{90}{}{1}
\resultdef{perscene/excavator_C_ps_knot033}{iter_ms_p50}{236}{}{1}
\resultdef{perscene/excavator_C_ps_knot033}{iter_ms_p95}{271}{}{1}
\resultdef{perscene/excavator_C_ps_knot033}{lpips}{0.078}{}{1}
\resultdef{perscene/excavator_C_ps_knot033}{mask_lpips}{0.108}{}{1}
\resultdef{perscene/excavator_C_ps_knot033}{mask_psnr}{26.83}{}{1}
\resultdef{perscene/excavator_C_ps_knot033}{mask_ssim}{0.807}{}{1}
\resultdef{perscene/excavator_C_ps_knot033}{mid_lpips}{0.091}{}{1}
\resultdef{perscene/excavator_C_ps_knot033}{mid_mask_lpips}{0.126}{}{1}
\resultdef{perscene/excavator_C_ps_knot033}{mid_mask_psnr}{25.69}{}{1}
\resultdef{perscene/excavator_C_ps_knot033}{mid_mask_ssim}{0.786}{}{1}
\resultdef{perscene/excavator_C_ps_knot033}{mid_psnr}{30.70}{}{1}
\resultdef{perscene/excavator_C_ps_knot033}{mid_ssim}{0.911}{}{1}
\resultdef{perscene/excavator_C_ps_knot033}{n_dynamic}{33324}{}{1}
\resultdef{perscene/excavator_C_ps_knot033}{n_static}{55027}{}{1}
\resultdef{perscene/excavator_C_ps_knot033}{psnr}{31.82}{}{1}
\resultdef{perscene/excavator_C_ps_knot033}{sensor_c_neg}{0.130}{}{1}
\resultdef{perscene/excavator_C_ps_knot033}{sensor_c_pos}{0.126}{}{1}
\resultdef{perscene/excavator_C_ps_knot033}{sensor_warp_max_dev}{0.249}{}{1}
\resultdef{perscene/excavator_C_ps_knot033}{ssim}{0.917}{}{1}
\resultdef{perscene/excavator_C_ps_knot033}{train_minutes}{102}{}{1}
\resultdef{perscene/excavator_C_ps_knot100}{iter_ms_p50}{236}{}{1}
\resultdef{perscene/excavator_C_ps_knot100}{iter_ms_p95}{271}{}{1}
\resultdef{perscene/excavator_C_ps_knot100}{lpips}{0.066}{}{1}
\resultdef{perscene/excavator_C_ps_knot100}{mask_lpips}{0.095}{}{1}
\resultdef{perscene/excavator_C_ps_knot100}{mask_psnr}{27.08}{}{1}
\resultdef{perscene/excavator_C_ps_knot100}{mask_ssim}{0.812}{}{1}
\resultdef{perscene/excavator_C_ps_knot100}{mid_lpips}{0.078}{}{1}
\resultdef{perscene/excavator_C_ps_knot100}{mid_mask_lpips}{0.116}{}{1}
\resultdef{perscene/excavator_C_ps_knot100}{mid_mask_psnr}{25.79}{}{1}
\resultdef{perscene/excavator_C_ps_knot100}{mid_mask_ssim}{0.788}{}{1}
\resultdef{perscene/excavator_C_ps_knot100}{mid_psnr}{31.17}{}{1}
\resultdef{perscene/excavator_C_ps_knot100}{mid_ssim}{0.914}{}{1}
\resultdef{perscene/excavator_C_ps_knot100}{n_dynamic}{37724}{}{1}
\resultdef{perscene/excavator_C_ps_knot100}{n_static}{42853}{}{1}
\resultdef{perscene/excavator_C_ps_knot100}{psnr}{32.32}{}{1}
\resultdef{perscene/excavator_C_ps_knot100}{sensor_c_neg}{0.129}{}{1}
\resultdef{perscene/excavator_C_ps_knot100}{sensor_c_pos}{0.125}{}{1}
\resultdef{perscene/excavator_C_ps_knot100}{sensor_warp_max_dev}{0.252}{}{1}
\resultdef{perscene/excavator_C_ps_knot100}{ssim}{0.922}{}{1}
\resultdef{perscene/excavator_C_ps_knot100}{train_minutes}{102}{}{1}
\resultdef{perscene/jeep_posefix_C_ps_D4}{iter_ms_p50}{179}{}{1}
\resultdef{perscene/jeep_posefix_C_ps_D4}{iter_ms_p95}{213}{}{1}
\resultdef{perscene/jeep_posefix_C_ps_D4}{lpips}{0.047}{}{1}
\resultdef{perscene/jeep_posefix_C_ps_D4}{mask_lpips}{0.088}{}{1}
\resultdef{perscene/jeep_posefix_C_ps_D4}{mask_psnr}{25.95}{}{1}
\resultdef{perscene/jeep_posefix_C_ps_D4}{mask_ssim}{0.744}{}{1}
\resultdef{perscene/jeep_posefix_C_ps_D4}{mid_lpips}{0.051}{}{1}
\resultdef{perscene/jeep_posefix_C_ps_D4}{mid_mask_lpips}{0.099}{}{1}
\resultdef{perscene/jeep_posefix_C_ps_D4}{mid_mask_psnr}{25.36}{}{1}
\resultdef{perscene/jeep_posefix_C_ps_D4}{mid_mask_ssim}{0.723}{}{1}
\resultdef{perscene/jeep_posefix_C_ps_D4}{mid_psnr}{30.35}{}{1}
\resultdef{perscene/jeep_posefix_C_ps_D4}{mid_ssim}{0.878}{}{1}
\resultdef{perscene/jeep_posefix_C_ps_D4}{n_dynamic}{28637}{}{1}
\resultdef{perscene/jeep_posefix_C_ps_D4}{n_static}{74260}{}{1}
\resultdef{perscene/jeep_posefix_C_ps_D4}{psnr}{30.98}{}{1}
\resultdef{perscene/jeep_posefix_C_ps_D4}{sensor_c_neg}{0.109}{}{1}
\resultdef{perscene/jeep_posefix_C_ps_D4}{sensor_c_pos}{0.108}{}{1}
\resultdef{perscene/jeep_posefix_C_ps_D4}{sensor_warp_max_dev}{0.258}{}{1}
\resultdef{perscene/jeep_posefix_C_ps_D4}{ssim}{0.884}{}{1}
\resultdef{perscene/jeep_posefix_C_ps_D4}{train_minutes}{79}{}{1}
\resultdef{perscene/jeep_posefix_C_ps_D4all}{iter_ms_p50}{186}{}{1}
\resultdef{perscene/jeep_posefix_C_ps_D4all}{iter_ms_p95}{220}{}{1}
\resultdef{perscene/jeep_posefix_C_ps_D4all}{lpips}{0.047}{}{1}
\resultdef{perscene/jeep_posefix_C_ps_D4all}{mask_lpips}{0.087}{}{1}
\resultdef{perscene/jeep_posefix_C_ps_D4all}{mask_psnr}{25.95}{}{1}
\resultdef{perscene/jeep_posefix_C_ps_D4all}{mask_ssim}{0.741}{}{1}
\resultdef{perscene/jeep_posefix_C_ps_D4all}{mid_lpips}{0.051}{}{1}
\resultdef{perscene/jeep_posefix_C_ps_D4all}{mid_mask_lpips}{0.096}{}{1}
\resultdef{perscene/jeep_posefix_C_ps_D4all}{mid_mask_psnr}{25.39}{}{1}
\resultdef{perscene/jeep_posefix_C_ps_D4all}{mid_mask_ssim}{0.722}{}{1}
\resultdef{perscene/jeep_posefix_C_ps_D4all}{mid_psnr}{30.41}{}{1}
\resultdef{perscene/jeep_posefix_C_ps_D4all}{mid_ssim}{0.878}{}{1}
\resultdef{perscene/jeep_posefix_C_ps_D4all}{n_dynamic}{33109}{}{1}
\resultdef{perscene/jeep_posefix_C_ps_D4all}{n_static}{95340}{}{1}
\resultdef{perscene/jeep_posefix_C_ps_D4all}{psnr}{31.02}{}{1}
\resultdef{perscene/jeep_posefix_C_ps_D4all}{sensor_c_neg}{0.109}{}{1}
\resultdef{perscene/jeep_posefix_C_ps_D4all}{sensor_c_pos}{0.108}{}{1}
\resultdef{perscene/jeep_posefix_C_ps_D4all}{sensor_warp_max_dev}{0.257}{}{1}
\resultdef{perscene/jeep_posefix_C_ps_D4all}{ssim}{0.884}{}{1}
\resultdef{perscene/jeep_posefix_C_ps_D4all}{train_minutes}{81}{}{1}
\resultdef{perscene/jeep_posefix_C_ps_S}{iter_ms_p50}{181}{}{1}
\resultdef{perscene/jeep_posefix_C_ps_S}{iter_ms_p95}{215}{}{1}
\resultdef{perscene/jeep_posefix_C_ps_S}{lpips}{0.048}{}{1}
\resultdef{perscene/jeep_posefix_C_ps_S}{mask_lpips}{0.098}{}{1}
\resultdef{perscene/jeep_posefix_C_ps_S}{mask_psnr}{25.85}{}{1}
\resultdef{perscene/jeep_posefix_C_ps_S}{mask_ssim}{0.743}{}{1}
\resultdef{perscene/jeep_posefix_C_ps_S}{mid_lpips}{0.052}{}{1}
\resultdef{perscene/jeep_posefix_C_ps_S}{mid_mask_lpips}{0.105}{}{1}
\resultdef{perscene/jeep_posefix_C_ps_S}{mid_mask_psnr}{25.30}{}{1}
\resultdef{perscene/jeep_posefix_C_ps_S}{mid_mask_ssim}{0.723}{}{1}
\resultdef{perscene/jeep_posefix_C_ps_S}{mid_psnr}{30.40}{}{1}
\resultdef{perscene/jeep_posefix_C_ps_S}{mid_ssim}{0.879}{}{1}
\resultdef{perscene/jeep_posefix_C_ps_S}{n_dynamic}{20386}{}{1}
\resultdef{perscene/jeep_posefix_C_ps_S}{n_static}{78760}{}{1}
\resultdef{perscene/jeep_posefix_C_ps_S}{psnr}{30.98}{}{1}
\resultdef{perscene/jeep_posefix_C_ps_S}{sensor_c_neg}{0.109}{}{1}
\resultdef{perscene/jeep_posefix_C_ps_S}{sensor_c_pos}{0.107}{}{1}
\resultdef{perscene/jeep_posefix_C_ps_S}{sensor_warp_max_dev}{0.258}{}{1}
\resultdef{perscene/jeep_posefix_C_ps_S}{ssim}{0.884}{}{1}
\resultdef{perscene/jeep_posefix_C_ps_S}{train_minutes}{79}{}{1}
\resultdef{perscene/jeep_posefix_C_ps_Srep}{iter_ms_p50}{179}{}{1}
\resultdef{perscene/jeep_posefix_C_ps_Srep}{iter_ms_p95}{212}{}{1}
\resultdef{perscene/jeep_posefix_C_ps_Srep}{lpips}{0.049}{}{1}
\resultdef{perscene/jeep_posefix_C_ps_Srep}{mask_lpips}{0.099}{}{1}
\resultdef{perscene/jeep_posefix_C_ps_Srep}{mask_psnr}{25.83}{}{1}
\resultdef{perscene/jeep_posefix_C_ps_Srep}{mask_ssim}{0.740}{}{1}
\resultdef{perscene/jeep_posefix_C_ps_Srep}{mid_lpips}{0.052}{}{1}
\resultdef{perscene/jeep_posefix_C_ps_Srep}{mid_mask_lpips}{0.108}{}{1}
\resultdef{perscene/jeep_posefix_C_ps_Srep}{mid_mask_psnr}{25.30}{}{1}
\resultdef{perscene/jeep_posefix_C_ps_Srep}{mid_mask_ssim}{0.721}{}{1}
\resultdef{perscene/jeep_posefix_C_ps_Srep}{mid_psnr}{30.38}{}{1}
\resultdef{perscene/jeep_posefix_C_ps_Srep}{mid_ssim}{0.877}{}{1}
\resultdef{perscene/jeep_posefix_C_ps_Srep}{n_dynamic}{22380}{}{1}
\resultdef{perscene/jeep_posefix_C_ps_Srep}{n_static}{80206}{}{1}
\resultdef{perscene/jeep_posefix_C_ps_Srep}{psnr}{30.97}{}{1}
\resultdef{perscene/jeep_posefix_C_ps_Srep}{sensor_c_neg}{0.109}{}{1}
\resultdef{perscene/jeep_posefix_C_ps_Srep}{sensor_c_pos}{0.108}{}{1}
\resultdef{perscene/jeep_posefix_C_ps_Srep}{sensor_warp_max_dev}{0.258}{}{1}
\resultdef{perscene/jeep_posefix_C_ps_Srep}{ssim}{0.883}{}{1}
\resultdef{perscene/jeep_posefix_C_ps_Srep}{train_minutes}{79}{}{1}
\resultdef{perscene/jeep_posefix_C_ps_b128}{iter_ms_p50}{182}{}{1}
\resultdef{perscene/jeep_posefix_C_ps_b128}{iter_ms_p95}{215}{}{1}
\resultdef{perscene/jeep_posefix_C_ps_b128}{lpips}{0.048}{}{1}
\resultdef{perscene/jeep_posefix_C_ps_b128}{mask_lpips}{0.094}{}{1}
\resultdef{perscene/jeep_posefix_C_ps_b128}{mask_psnr}{25.91}{}{1}
\resultdef{perscene/jeep_posefix_C_ps_b128}{mask_ssim}{0.741}{}{1}
\resultdef{perscene/jeep_posefix_C_ps_b128}{mid_lpips}{0.052}{}{1}
\resultdef{perscene/jeep_posefix_C_ps_b128}{mid_mask_lpips}{0.101}{}{1}
\resultdef{perscene/jeep_posefix_C_ps_b128}{mid_mask_psnr}{25.45}{}{1}
\resultdef{perscene/jeep_posefix_C_ps_b128}{mid_mask_ssim}{0.724}{}{1}
\resultdef{perscene/jeep_posefix_C_ps_b128}{mid_psnr}{30.36}{}{1}
\resultdef{perscene/jeep_posefix_C_ps_b128}{mid_ssim}{0.878}{}{1}
\resultdef{perscene/jeep_posefix_C_ps_b128}{n_dynamic}{22198}{}{1}
\resultdef{perscene/jeep_posefix_C_ps_b128}{n_static}{75146}{}{1}
\resultdef{perscene/jeep_posefix_C_ps_b128}{psnr}{30.98}{}{1}
\resultdef{perscene/jeep_posefix_C_ps_b128}{sensor_c_neg}{0.109}{}{1}
\resultdef{perscene/jeep_posefix_C_ps_b128}{sensor_c_pos}{0.108}{}{1}
\resultdef{perscene/jeep_posefix_C_ps_b128}{sensor_warp_max_dev}{0.257}{}{1}
\resultdef{perscene/jeep_posefix_C_ps_b128}{ssim}{0.884}{}{1}
\resultdef{perscene/jeep_posefix_C_ps_b128}{train_minutes}{80}{}{1}
\resultdef{perscene/jeep_posefix_C_ps_conf}{iter_ms_p50}{232}{}{1}
\resultdef{perscene/jeep_posefix_C_ps_conf}{iter_ms_p95}{282}{}{1}
\resultdef{perscene/jeep_posefix_C_ps_conf}{lpips}{0.048}{}{1}
\resultdef{perscene/jeep_posefix_C_ps_conf}{mask_lpips}{0.095}{}{1}
\resultdef{perscene/jeep_posefix_C_ps_conf}{mask_psnr}{26.09}{}{1}
\resultdef{perscene/jeep_posefix_C_ps_conf}{mask_ssim}{0.752}{}{1}
\resultdef{perscene/jeep_posefix_C_ps_conf}{mid_lpips}{0.052}{}{1}
\resultdef{perscene/jeep_posefix_C_ps_conf}{mid_mask_lpips}{0.101}{}{1}
\resultdef{perscene/jeep_posefix_C_ps_conf}{mid_mask_psnr}{25.52}{}{1}
\resultdef{perscene/jeep_posefix_C_ps_conf}{mid_mask_ssim}{0.733}{}{1}
\resultdef{perscene/jeep_posefix_C_ps_conf}{mid_psnr}{30.47}{}{1}
\resultdef{perscene/jeep_posefix_C_ps_conf}{mid_ssim}{0.879}{}{1}
\resultdef{perscene/jeep_posefix_C_ps_conf}{n_dynamic}{26492}{}{1}
\resultdef{perscene/jeep_posefix_C_ps_conf}{n_static}{76844}{}{1}
\resultdef{perscene/jeep_posefix_C_ps_conf}{psnr}{31.10}{}{1}
\resultdef{perscene/jeep_posefix_C_ps_conf}{sensor_c_neg}{0.109}{}{1}
\resultdef{perscene/jeep_posefix_C_ps_conf}{sensor_c_pos}{0.107}{}{1}
\resultdef{perscene/jeep_posefix_C_ps_conf}{sensor_warp_max_dev}{0.259}{}{1}
\resultdef{perscene/jeep_posefix_C_ps_conf}{ssim}{0.885}{}{1}
\resultdef{perscene/jeep_posefix_C_ps_conf}{train_minutes}{102}{}{1}
\resultdef{perscene/jeep_posefix_C_ps_evs3k}{iter_ms_p50}{183}{}{1}
\resultdef{perscene/jeep_posefix_C_ps_evs3k}{iter_ms_p95}{216}{}{1}
\resultdef{perscene/jeep_posefix_C_ps_evs3k}{lpips}{0.047}{}{1}
\resultdef{perscene/jeep_posefix_C_ps_evs3k}{mask_lpips}{0.093}{}{1}
\resultdef{perscene/jeep_posefix_C_ps_evs3k}{mask_psnr}{25.97}{}{1}
\resultdef{perscene/jeep_posefix_C_ps_evs3k}{mask_ssim}{0.744}{}{1}
\resultdef{perscene/jeep_posefix_C_ps_evs3k}{mid_lpips}{0.051}{}{1}
\resultdef{perscene/jeep_posefix_C_ps_evs3k}{mid_mask_lpips}{0.100}{}{1}
\resultdef{perscene/jeep_posefix_C_ps_evs3k}{mid_mask_psnr}{25.51}{}{1}
\resultdef{perscene/jeep_posefix_C_ps_evs3k}{mid_mask_ssim}{0.726}{}{1}
\resultdef{perscene/jeep_posefix_C_ps_evs3k}{mid_psnr}{30.49}{}{1}
\resultdef{perscene/jeep_posefix_C_ps_evs3k}{mid_ssim}{0.879}{}{1}
\resultdef{perscene/jeep_posefix_C_ps_evs3k}{n_dynamic}{21259}{}{1}
\resultdef{perscene/jeep_posefix_C_ps_evs3k}{n_static}{76888}{}{1}
\resultdef{perscene/jeep_posefix_C_ps_evs3k}{psnr}{31.04}{}{1}
\resultdef{perscene/jeep_posefix_C_ps_evs3k}{sensor_c_neg}{0.109}{}{1}
\resultdef{perscene/jeep_posefix_C_ps_evs3k}{sensor_c_pos}{0.107}{}{1}
\resultdef{perscene/jeep_posefix_C_ps_evs3k}{sensor_warp_max_dev}{0.258}{}{1}
\resultdef{perscene/jeep_posefix_C_ps_evs3k}{ssim}{0.884}{}{1}
\resultdef{perscene/jeep_posefix_C_ps_evs3k}{train_minutes}{85}{}{1}
\resultdef{perscene/jeep_posefix_C_ps_evs8k}{iter_ms_p50}{180}{}{1}
\resultdef{perscene/jeep_posefix_C_ps_evs8k}{iter_ms_p95}{214}{}{1}
\resultdef{perscene/jeep_posefix_C_ps_evs8k}{lpips}{0.049}{}{1}
\resultdef{perscene/jeep_posefix_C_ps_evs8k}{mask_lpips}{0.097}{}{1}
\resultdef{perscene/jeep_posefix_C_ps_evs8k}{mask_psnr}{25.79}{}{1}
\resultdef{perscene/jeep_posefix_C_ps_evs8k}{mask_ssim}{0.740}{}{1}
\resultdef{perscene/jeep_posefix_C_ps_evs8k}{mid_lpips}{0.053}{}{1}
\resultdef{perscene/jeep_posefix_C_ps_evs8k}{mid_mask_lpips}{0.104}{}{1}
\resultdef{perscene/jeep_posefix_C_ps_evs8k}{mid_mask_psnr}{25.24}{}{1}
\resultdef{perscene/jeep_posefix_C_ps_evs8k}{mid_mask_ssim}{0.722}{}{1}
\resultdef{perscene/jeep_posefix_C_ps_evs8k}{mid_psnr}{30.30}{}{1}
\resultdef{perscene/jeep_posefix_C_ps_evs8k}{mid_ssim}{0.877}{}{1}
\resultdef{perscene/jeep_posefix_C_ps_evs8k}{n_dynamic}{27979}{}{1}
\resultdef{perscene/jeep_posefix_C_ps_evs8k}{n_static}{80837}{}{1}
\resultdef{perscene/jeep_posefix_C_ps_evs8k}{psnr}{30.93}{}{1}
\resultdef{perscene/jeep_posefix_C_ps_evs8k}{sensor_c_neg}{0.108}{}{1}
\resultdef{perscene/jeep_posefix_C_ps_evs8k}{sensor_c_pos}{0.107}{}{1}
\resultdef{perscene/jeep_posefix_C_ps_evs8k}{sensor_warp_max_dev}{0.260}{}{1}
\resultdef{perscene/jeep_posefix_C_ps_evs8k}{ssim}{0.883}{}{1}
\resultdef{perscene/jeep_posefix_C_ps_evs8k}{train_minutes}{71}{}{1}
\resultdef{perscene/jeep_posefix_C_ps_knot033}{iter_ms_p50}{180}{}{1}
\resultdef{perscene/jeep_posefix_C_ps_knot033}{iter_ms_p95}{213}{}{1}
\resultdef{perscene/jeep_posefix_C_ps_knot033}{lpips}{0.050}{}{1}
\resultdef{perscene/jeep_posefix_C_ps_knot033}{mask_lpips}{0.101}{}{1}
\resultdef{perscene/jeep_posefix_C_ps_knot033}{mask_psnr}{25.73}{}{1}
\resultdef{perscene/jeep_posefix_C_ps_knot033}{mask_ssim}{0.738}{}{1}
\resultdef{perscene/jeep_posefix_C_ps_knot033}{mid_lpips}{0.054}{}{1}
\resultdef{perscene/jeep_posefix_C_ps_knot033}{mid_mask_lpips}{0.107}{}{1}
\resultdef{perscene/jeep_posefix_C_ps_knot033}{mid_mask_psnr}{25.30}{}{1}
\resultdef{perscene/jeep_posefix_C_ps_knot033}{mid_mask_ssim}{0.722}{}{1}
\resultdef{perscene/jeep_posefix_C_ps_knot033}{mid_psnr}{30.35}{}{1}
\resultdef{perscene/jeep_posefix_C_ps_knot033}{mid_ssim}{0.877}{}{1}
\resultdef{perscene/jeep_posefix_C_ps_knot033}{n_dynamic}{20520}{}{1}
\resultdef{perscene/jeep_posefix_C_ps_knot033}{n_static}{78738}{}{1}
\resultdef{perscene/jeep_posefix_C_ps_knot033}{psnr}{30.85}{}{1}
\resultdef{perscene/jeep_posefix_C_ps_knot033}{sensor_c_neg}{0.109}{}{1}
\resultdef{perscene/jeep_posefix_C_ps_knot033}{sensor_c_pos}{0.107}{}{1}
\resultdef{perscene/jeep_posefix_C_ps_knot033}{sensor_warp_max_dev}{0.258}{}{1}
\resultdef{perscene/jeep_posefix_C_ps_knot033}{ssim}{0.882}{}{1}
\resultdef{perscene/jeep_posefix_C_ps_knot033}{train_minutes}{79}{}{1}
\resultdef{perscene/jeep_posefix_C_ps_knot100}{iter_ms_p50}{181}{}{1}
\resultdef{perscene/jeep_posefix_C_ps_knot100}{iter_ms_p95}{214}{}{1}
\resultdef{perscene/jeep_posefix_C_ps_knot100}{lpips}{0.047}{}{1}
\resultdef{perscene/jeep_posefix_C_ps_knot100}{mask_lpips}{0.092}{}{1}
\resultdef{perscene/jeep_posefix_C_ps_knot100}{mask_psnr}{26.13}{}{1}
\resultdef{perscene/jeep_posefix_C_ps_knot100}{mask_ssim}{0.752}{}{1}
\resultdef{perscene/jeep_posefix_C_ps_knot100}{mid_lpips}{0.051}{}{1}
\resultdef{perscene/jeep_posefix_C_ps_knot100}{mid_mask_lpips}{0.098}{}{1}
\resultdef{perscene/jeep_posefix_C_ps_knot100}{mid_mask_psnr}{25.48}{}{1}
\resultdef{perscene/jeep_posefix_C_ps_knot100}{mid_mask_ssim}{0.730}{}{1}
\resultdef{perscene/jeep_posefix_C_ps_knot100}{mid_psnr}{30.36}{}{1}
\resultdef{perscene/jeep_posefix_C_ps_knot100}{mid_ssim}{0.879}{}{1}
\resultdef{perscene/jeep_posefix_C_ps_knot100}{n_dynamic}{22828}{}{1}
\resultdef{perscene/jeep_posefix_C_ps_knot100}{n_static}{70250}{}{1}
\resultdef{perscene/jeep_posefix_C_ps_knot100}{psnr}{31.06}{}{1}
\resultdef{perscene/jeep_posefix_C_ps_knot100}{sensor_c_neg}{0.109}{}{1}
\resultdef{perscene/jeep_posefix_C_ps_knot100}{sensor_c_pos}{0.107}{}{1}
\resultdef{perscene/jeep_posefix_C_ps_knot100}{sensor_warp_max_dev}{0.258}{}{1}
\resultdef{perscene/jeep_posefix_C_ps_knot100}{ssim}{0.885}{}{1}
\resultdef{perscene/jeep_posefix_C_ps_knot100}{train_minutes}{79}{}{1}
\resultdef{perscene/sunflower_C_ps_D4}{iter_ms_p50}{194}{}{1}
\resultdef{perscene/sunflower_C_ps_D4}{iter_ms_p95}{227}{}{1}
\resultdef{perscene/sunflower_C_ps_D4}{lpips}{0.048}{}{1}
\resultdef{perscene/sunflower_C_ps_D4}{mask_lpips}{0.081}{}{1}
\resultdef{perscene/sunflower_C_ps_D4}{mask_psnr}{24.00}{}{1}
\resultdef{perscene/sunflower_C_ps_D4}{mask_ssim}{0.770}{}{1}
\resultdef{perscene/sunflower_C_ps_D4}{mid_lpips}{0.057}{}{1}
\resultdef{perscene/sunflower_C_ps_D4}{mid_mask_lpips}{0.102}{}{1}
\resultdef{perscene/sunflower_C_ps_D4}{mid_mask_psnr}{22.65}{}{1}
\resultdef{perscene/sunflower_C_ps_D4}{mid_mask_ssim}{0.750}{}{1}
\resultdef{perscene/sunflower_C_ps_D4}{mid_psnr}{29.46}{}{1}
\resultdef{perscene/sunflower_C_ps_D4}{mid_ssim}{0.891}{}{1}
\resultdef{perscene/sunflower_C_ps_D4}{n_dynamic}{12189}{}{1}
\resultdef{perscene/sunflower_C_ps_D4}{n_static}{123137}{}{1}
\resultdef{perscene/sunflower_C_ps_D4}{psnr}{30.24}{}{1}
\resultdef{perscene/sunflower_C_ps_D4}{sensor_c_neg}{0.115}{}{1}
\resultdef{perscene/sunflower_C_ps_D4}{sensor_c_pos}{0.115}{}{1}
\resultdef{perscene/sunflower_C_ps_D4}{sensor_warp_max_dev}{0.240}{}{1}
\resultdef{perscene/sunflower_C_ps_D4}{ssim}{0.895}{}{1}
\resultdef{perscene/sunflower_C_ps_D4}{train_minutes}{85}{}{1}
\resultdef{perscene/sunflower_C_ps_D4all}{iter_ms_p50}{194}{}{1}
\resultdef{perscene/sunflower_C_ps_D4all}{iter_ms_p95}{226}{}{1}
\resultdef{perscene/sunflower_C_ps_D4all}{lpips}{0.049}{}{1}
\resultdef{perscene/sunflower_C_ps_D4all}{mask_lpips}{0.079}{}{1}
\resultdef{perscene/sunflower_C_ps_D4all}{mask_psnr}{24.22}{}{1}
\resultdef{perscene/sunflower_C_ps_D4all}{mask_ssim}{0.780}{}{1}
\resultdef{perscene/sunflower_C_ps_D4all}{mid_lpips}{0.057}{}{1}
\resultdef{perscene/sunflower_C_ps_D4all}{mid_mask_lpips}{0.100}{}{1}
\resultdef{perscene/sunflower_C_ps_D4all}{mid_mask_psnr}{22.63}{}{1}
\resultdef{perscene/sunflower_C_ps_D4all}{mid_mask_ssim}{0.756}{}{1}
\resultdef{perscene/sunflower_C_ps_D4all}{mid_psnr}{29.45}{}{1}
\resultdef{perscene/sunflower_C_ps_D4all}{mid_ssim}{0.892}{}{1}
\resultdef{perscene/sunflower_C_ps_D4all}{n_dynamic}{13795}{}{1}
\resultdef{perscene/sunflower_C_ps_D4all}{n_static}{123113}{}{1}
\resultdef{perscene/sunflower_C_ps_D4all}{psnr}{30.33}{}{1}
\resultdef{perscene/sunflower_C_ps_D4all}{sensor_c_neg}{0.115}{}{1}
\resultdef{perscene/sunflower_C_ps_D4all}{sensor_c_pos}{0.115}{}{1}
\resultdef{perscene/sunflower_C_ps_D4all}{sensor_warp_max_dev}{0.239}{}{1}
\resultdef{perscene/sunflower_C_ps_D4all}{ssim}{0.896}{}{1}
\resultdef{perscene/sunflower_C_ps_D4all}{train_minutes}{85}{}{1}
\resultdef{perscene/sunflower_C_ps_S}{iter_ms_p50}{246}{}{1}
\resultdef{perscene/sunflower_C_ps_S}{iter_ms_p95}{289}{}{1}
\resultdef{perscene/sunflower_C_ps_S}{lpips}{0.048}{}{1}
\resultdef{perscene/sunflower_C_ps_S}{mask_lpips}{0.077}{}{1}
\resultdef{perscene/sunflower_C_ps_S}{mask_psnr}{24.32}{}{1}
\resultdef{perscene/sunflower_C_ps_S}{mask_ssim}{0.780}{}{1}
\resultdef{perscene/sunflower_C_ps_S}{mid_lpips}{0.056}{}{1}
\resultdef{perscene/sunflower_C_ps_S}{mid_mask_lpips}{0.094}{}{1}
\resultdef{perscene/sunflower_C_ps_S}{mid_mask_psnr}{22.80}{}{1}
\resultdef{perscene/sunflower_C_ps_S}{mid_mask_ssim}{0.757}{}{1}
\resultdef{perscene/sunflower_C_ps_S}{mid_psnr}{29.51}{}{1}
\resultdef{perscene/sunflower_C_ps_S}{mid_ssim}{0.892}{}{1}
\resultdef{perscene/sunflower_C_ps_S}{n_dynamic}{11757}{}{1}
\resultdef{perscene/sunflower_C_ps_S}{n_static}{125709}{}{1}
\resultdef{perscene/sunflower_C_ps_S}{psnr}{30.31}{}{1}
\resultdef{perscene/sunflower_C_ps_S}{sensor_c_neg}{0.115}{}{1}
\resultdef{perscene/sunflower_C_ps_S}{sensor_c_pos}{0.115}{}{1}
\resultdef{perscene/sunflower_C_ps_S}{sensor_warp_max_dev}{0.240}{}{1}
\resultdef{perscene/sunflower_C_ps_S}{ssim}{0.895}{}{1}
\resultdef{perscene/sunflower_C_ps_S}{train_minutes}{107}{}{1}
\resultdef{perscene/sunflower_C_ps_Srep}{iter_ms_p50}{196}{}{1}
\resultdef{perscene/sunflower_C_ps_Srep}{iter_ms_p95}{228}{}{1}
\resultdef{perscene/sunflower_C_ps_Srep}{lpips}{0.043}{}{1}
\resultdef{perscene/sunflower_C_ps_Srep}{mask_lpips}{0.068}{}{1}
\resultdef{perscene/sunflower_C_ps_Srep}{mask_psnr}{24.78}{}{1}
\resultdef{perscene/sunflower_C_ps_Srep}{mask_ssim}{0.783}{}{1}
\resultdef{perscene/sunflower_C_ps_Srep}{mid_lpips}{0.051}{}{1}
\resultdef{perscene/sunflower_C_ps_Srep}{mid_mask_lpips}{0.087}{}{1}
\resultdef{perscene/sunflower_C_ps_Srep}{mid_mask_psnr}{23.21}{}{1}
\resultdef{perscene/sunflower_C_ps_Srep}{mid_mask_ssim}{0.758}{}{1}
\resultdef{perscene/sunflower_C_ps_Srep}{mid_psnr}{29.88}{}{1}
\resultdef{perscene/sunflower_C_ps_Srep}{mid_ssim}{0.893}{}{1}
\resultdef{perscene/sunflower_C_ps_Srep}{n_dynamic}{11100}{}{1}
\resultdef{perscene/sunflower_C_ps_Srep}{n_static}{118261}{}{1}
\resultdef{perscene/sunflower_C_ps_Srep}{psnr}{30.70}{}{1}
\resultdef{perscene/sunflower_C_ps_Srep}{sensor_c_neg}{0.115}{}{1}
\resultdef{perscene/sunflower_C_ps_Srep}{sensor_c_pos}{0.115}{}{1}
\resultdef{perscene/sunflower_C_ps_Srep}{sensor_warp_max_dev}{0.239}{}{1}
\resultdef{perscene/sunflower_C_ps_Srep}{ssim}{0.897}{}{1}
\resultdef{perscene/sunflower_C_ps_Srep}{train_minutes}{86}{}{1}
\resultdef{perscene/sunflower_C_ps_b128}{iter_ms_p50}{194}{}{1}
\resultdef{perscene/sunflower_C_ps_b128}{iter_ms_p95}{227}{}{1}
\resultdef{perscene/sunflower_C_ps_b128}{lpips}{0.054}{}{1}
\resultdef{perscene/sunflower_C_ps_b128}{mask_lpips}{0.094}{}{1}
\resultdef{perscene/sunflower_C_ps_b128}{mask_psnr}{23.30}{}{1}
\resultdef{perscene/sunflower_C_ps_b128}{mask_ssim}{0.762}{}{1}
\resultdef{perscene/sunflower_C_ps_b128}{mid_lpips}{0.063}{}{1}
\resultdef{perscene/sunflower_C_ps_b128}{mid_mask_lpips}{0.118}{}{1}
\resultdef{perscene/sunflower_C_ps_b128}{mid_mask_psnr}{21.94}{}{1}
\resultdef{perscene/sunflower_C_ps_b128}{mid_mask_ssim}{0.740}{}{1}
\resultdef{perscene/sunflower_C_ps_b128}{mid_psnr}{29.01}{}{1}
\resultdef{perscene/sunflower_C_ps_b128}{mid_ssim}{0.890}{}{1}
\resultdef{perscene/sunflower_C_ps_b128}{n_dynamic}{11372}{}{1}
\resultdef{perscene/sunflower_C_ps_b128}{n_static}{121197}{}{1}
\resultdef{perscene/sunflower_C_ps_b128}{psnr}{29.83}{}{1}
\resultdef{perscene/sunflower_C_ps_b128}{sensor_c_neg}{0.115}{}{1}
\resultdef{perscene/sunflower_C_ps_b128}{sensor_c_pos}{0.115}{}{1}
\resultdef{perscene/sunflower_C_ps_b128}{sensor_warp_max_dev}{0.240}{}{1}
\resultdef{perscene/sunflower_C_ps_b128}{ssim}{0.893}{}{1}
\resultdef{perscene/sunflower_C_ps_b128}{train_minutes}{85}{}{1}
\resultdef{perscene/sunflower_C_ps_conf}{iter_ms_p50}{201}{}{1}
\resultdef{perscene/sunflower_C_ps_conf}{iter_ms_p95}{237}{}{1}
\resultdef{perscene/sunflower_C_ps_conf}{lpips}{0.049}{}{1}
\resultdef{perscene/sunflower_C_ps_conf}{mask_lpips}{0.080}{}{1}
\resultdef{perscene/sunflower_C_ps_conf}{mask_psnr}{24.39}{}{1}
\resultdef{perscene/sunflower_C_ps_conf}{mask_ssim}{0.783}{}{1}
\resultdef{perscene/sunflower_C_ps_conf}{mid_lpips}{0.055}{}{1}
\resultdef{perscene/sunflower_C_ps_conf}{mid_mask_lpips}{0.093}{}{1}
\resultdef{perscene/sunflower_C_ps_conf}{mid_mask_psnr}{23.43}{}{1}
\resultdef{perscene/sunflower_C_ps_conf}{mid_mask_ssim}{0.769}{}{1}
\resultdef{perscene/sunflower_C_ps_conf}{mid_psnr}{29.91}{}{1}
\resultdef{perscene/sunflower_C_ps_conf}{mid_ssim}{0.893}{}{1}
\resultdef{perscene/sunflower_C_ps_conf}{n_dynamic}{11611}{}{1}
\resultdef{perscene/sunflower_C_ps_conf}{n_static}{127164}{}{1}
\resultdef{perscene/sunflower_C_ps_conf}{psnr}{30.40}{}{1}
\resultdef{perscene/sunflower_C_ps_conf}{sensor_c_neg}{0.116}{}{1}
\resultdef{perscene/sunflower_C_ps_conf}{sensor_c_pos}{0.115}{}{1}
\resultdef{perscene/sunflower_C_ps_conf}{sensor_warp_max_dev}{0.240}{}{1}
\resultdef{perscene/sunflower_C_ps_conf}{ssim}{0.896}{}{1}
\resultdef{perscene/sunflower_C_ps_conf}{train_minutes}{94}{}{1}
\resultdef{perscene/sunflower_C_ps_evs3k}{iter_ms_p50}{197}{}{1}
\resultdef{perscene/sunflower_C_ps_evs3k}{iter_ms_p95}{229}{}{1}
\resultdef{perscene/sunflower_C_ps_evs3k}{lpips}{0.040}{}{1}
\resultdef{perscene/sunflower_C_ps_evs3k}{mask_lpips}{0.058}{}{1}
\resultdef{perscene/sunflower_C_ps_evs3k}{mask_psnr}{25.81}{}{1}
\resultdef{perscene/sunflower_C_ps_evs3k}{mask_ssim}{0.799}{}{1}
\resultdef{perscene/sunflower_C_ps_evs3k}{mid_lpips}{0.045}{}{1}
\resultdef{perscene/sunflower_C_ps_evs3k}{mid_mask_lpips}{0.069}{}{1}
\resultdef{perscene/sunflower_C_ps_evs3k}{mid_mask_psnr}{24.77}{}{1}
\resultdef{perscene/sunflower_C_ps_evs3k}{mid_mask_ssim}{0.782}{}{1}
\resultdef{perscene/sunflower_C_ps_evs3k}{mid_psnr}{30.67}{}{1}
\resultdef{perscene/sunflower_C_ps_evs3k}{mid_ssim}{0.896}{}{1}
\resultdef{perscene/sunflower_C_ps_evs3k}{n_dynamic}{11299}{}{1}
\resultdef{perscene/sunflower_C_ps_evs3k}{n_static}{124122}{}{1}
\resultdef{perscene/sunflower_C_ps_evs3k}{psnr}{31.17}{}{1}
\resultdef{perscene/sunflower_C_ps_evs3k}{sensor_c_neg}{0.116}{}{1}
\resultdef{perscene/sunflower_C_ps_evs3k}{sensor_c_pos}{0.115}{}{1}
\resultdef{perscene/sunflower_C_ps_evs3k}{sensor_warp_max_dev}{0.240}{}{1}
\resultdef{perscene/sunflower_C_ps_evs3k}{ssim}{0.898}{}{1}
\resultdef{perscene/sunflower_C_ps_evs3k}{train_minutes}{91}{}{1}
\resultdef{perscene/sunflower_C_ps_evs8k}{iter_ms_p50}{193}{}{1}
\resultdef{perscene/sunflower_C_ps_evs8k}{iter_ms_p95}{226}{}{1}
\resultdef{perscene/sunflower_C_ps_evs8k}{lpips}{0.046}{}{1}
\resultdef{perscene/sunflower_C_ps_evs8k}{mask_lpips}{0.075}{}{1}
\resultdef{perscene/sunflower_C_ps_evs8k}{mask_psnr}{24.07}{}{1}
\resultdef{perscene/sunflower_C_ps_evs8k}{mask_ssim}{0.771}{}{1}
\resultdef{perscene/sunflower_C_ps_evs8k}{mid_lpips}{0.055}{}{1}
\resultdef{perscene/sunflower_C_ps_evs8k}{mid_mask_lpips}{0.098}{}{1}
\resultdef{perscene/sunflower_C_ps_evs8k}{mid_mask_psnr}{22.41}{}{1}
\resultdef{perscene/sunflower_C_ps_evs8k}{mid_mask_ssim}{0.745}{}{1}
\resultdef{perscene/sunflower_C_ps_evs8k}{mid_psnr}{29.36}{}{1}
\resultdef{perscene/sunflower_C_ps_evs8k}{mid_ssim}{0.891}{}{1}
\resultdef{perscene/sunflower_C_ps_evs8k}{n_dynamic}{13000}{}{1}
\resultdef{perscene/sunflower_C_ps_evs8k}{n_static}{107298}{}{1}
\resultdef{perscene/sunflower_C_ps_evs8k}{psnr}{30.31}{}{1}
\resultdef{perscene/sunflower_C_ps_evs8k}{sensor_c_neg}{0.115}{}{1}
\resultdef{perscene/sunflower_C_ps_evs8k}{sensor_c_pos}{0.114}{}{1}
\resultdef{perscene/sunflower_C_ps_evs8k}{sensor_warp_max_dev}{0.242}{}{1}
\resultdef{perscene/sunflower_C_ps_evs8k}{ssim}{0.895}{}{1}
\resultdef{perscene/sunflower_C_ps_evs8k}{train_minutes}{76}{}{1}
\resultdef{perscene/sunflower_C_ps_knot033}{iter_ms_p50}{193}{}{1}
\resultdef{perscene/sunflower_C_ps_knot033}{iter_ms_p95}{227}{}{1}
\resultdef{perscene/sunflower_C_ps_knot033}{lpips}{0.046}{}{1}
\resultdef{perscene/sunflower_C_ps_knot033}{mask_lpips}{0.075}{}{1}
\resultdef{perscene/sunflower_C_ps_knot033}{mask_psnr}{24.55}{}{1}
\resultdef{perscene/sunflower_C_ps_knot033}{mask_ssim}{0.780}{}{1}
\resultdef{perscene/sunflower_C_ps_knot033}{mid_lpips}{0.054}{}{1}
\resultdef{perscene/sunflower_C_ps_knot033}{mid_mask_lpips}{0.094}{}{1}
\resultdef{perscene/sunflower_C_ps_knot033}{mid_mask_psnr}{22.91}{}{1}
\resultdef{perscene/sunflower_C_ps_knot033}{mid_mask_ssim}{0.757}{}{1}
\resultdef{perscene/sunflower_C_ps_knot033}{mid_psnr}{29.64}{}{1}
\resultdef{perscene/sunflower_C_ps_knot033}{mid_ssim}{0.892}{}{1}
\resultdef{perscene/sunflower_C_ps_knot033}{n_dynamic}{11063}{}{1}
\resultdef{perscene/sunflower_C_ps_knot033}{n_static}{126528}{}{1}
\resultdef{perscene/sunflower_C_ps_knot033}{psnr}{30.51}{}{1}
\resultdef{perscene/sunflower_C_ps_knot033}{sensor_c_neg}{0.115}{}{1}
\resultdef{perscene/sunflower_C_ps_knot033}{sensor_c_pos}{0.115}{}{1}
\resultdef{perscene/sunflower_C_ps_knot033}{sensor_warp_max_dev}{0.239}{}{1}
\resultdef{perscene/sunflower_C_ps_knot033}{ssim}{0.896}{}{1}
\resultdef{perscene/sunflower_C_ps_knot033}{train_minutes}{85}{}{1}
\resultdef{perscene/sunflower_C_ps_knot100}{iter_ms_p50}{194}{}{1}
\resultdef{perscene/sunflower_C_ps_knot100}{iter_ms_p95}{227}{}{1}
\resultdef{perscene/sunflower_C_ps_knot100}{lpips}{0.044}{}{1}
\resultdef{perscene/sunflower_C_ps_knot100}{mask_lpips}{0.069}{}{1}
\resultdef{perscene/sunflower_C_ps_knot100}{mask_psnr}{24.33}{}{1}
\resultdef{perscene/sunflower_C_ps_knot100}{mask_ssim}{0.776}{}{1}
\resultdef{perscene/sunflower_C_ps_knot100}{mid_lpips}{0.051}{}{1}
\resultdef{perscene/sunflower_C_ps_knot100}{mid_mask_lpips}{0.086}{}{1}
\resultdef{perscene/sunflower_C_ps_knot100}{mid_mask_psnr}{23.05}{}{1}
\resultdef{perscene/sunflower_C_ps_knot100}{mid_mask_ssim}{0.755}{}{1}
\resultdef{perscene/sunflower_C_ps_knot100}{mid_psnr}{29.75}{}{1}
\resultdef{perscene/sunflower_C_ps_knot100}{mid_ssim}{0.892}{}{1}
\resultdef{perscene/sunflower_C_ps_knot100}{n_dynamic}{12259}{}{1}
\resultdef{perscene/sunflower_C_ps_knot100}{n_static}{117768}{}{1}
\resultdef{perscene/sunflower_C_ps_knot100}{psnr}{30.45}{}{1}
\resultdef{perscene/sunflower_C_ps_knot100}{sensor_c_neg}{0.115}{}{1}
\resultdef{perscene/sunflower_C_ps_knot100}{sensor_c_pos}{0.115}{}{1}
\resultdef{perscene/sunflower_C_ps_knot100}{sensor_warp_max_dev}{0.239}{}{1}
\resultdef{perscene/sunflower_C_ps_knot100}{ssim}{0.895}{}{1}
\resultdef{perscene/sunflower_C_ps_knot100}{train_minutes}{85}{}{1}
\resultdef{persistence/bird_B}{tides_auc_g2s}{0.849}{}{2}
\resultdef{persistence/bird_B}{tides_auc_s2g}{0.854}{}{2}
\resultdef{persistence/bird_B}{tides_f1}{0.765}{}{2}
\resultdef{persistence/bird_B}{tides_f1_off}{0.761}{}{2}
\resultdef{persistence/bird_B}{tides_f1_on}{0.769}{}{2}
\resultdef{persistence/bird_B}{tides_lnn}{0.293}{}{2}
\resultdef{persistence/bird_B}{tides_ratio}{1.00}{}{2}
\resultdef{persistence/bird_C}{tides_auc_g2s}{0.843}{}{2}
\resultdef{persistence/bird_C}{tides_auc_s2g}{0.854}{}{2}
\resultdef{persistence/bird_C}{tides_f1}{0.763}{}{2}
\resultdef{persistence/bird_C}{tides_f1_off}{0.758}{}{2}
\resultdef{persistence/bird_C}{tides_f1_on}{0.768}{}{2}
\resultdef{persistence/bird_C}{tides_lnn}{0.297}{}{2}
\resultdef{persistence/bird_C}{tides_ratio}{1.00}{}{2}
\resultdef{persistence/bird_D}{tides_auc_g2s}{0.843}{}{2}
\resultdef{persistence/bird_D}{tides_auc_s2g}{0.854}{}{2}
\resultdef{persistence/bird_D}{tides_f1}{0.763}{}{2}
\resultdef{persistence/bird_D}{tides_f1_off}{0.758}{}{2}
\resultdef{persistence/bird_D}{tides_f1_on}{0.768}{}{2}
\resultdef{persistence/bird_D}{tides_lnn}{0.297}{}{2}
\resultdef{persistence/bird_D}{tides_ratio}{1.00}{}{2}
\resultdef{persistence/excavator_C}{tides_auc_g2s}{0.866}{}{2}
\resultdef{persistence/excavator_C}{tides_auc_s2g}{0.868}{}{2}
\resultdef{persistence/excavator_C}{tides_f1}{0.788}{}{2}
\resultdef{persistence/excavator_C}{tides_f1_off}{0.785}{}{2}
\resultdef{persistence/excavator_C}{tides_f1_on}{0.791}{}{2}
\resultdef{persistence/excavator_C}{tides_lnn}{0.268}{}{2}
\resultdef{persistence/excavator_C}{tides_ratio}{1.03}{}{2}
\resultdef{persistence/excavator_D}{tides_auc_g2s}{0.862}{}{2}
\resultdef{persistence/excavator_D}{tides_auc_s2g}{0.870}{}{2}
\resultdef{persistence/excavator_D}{tides_f1}{0.785}{}{2}
\resultdef{persistence/excavator_D}{tides_f1_off}{0.781}{}{2}
\resultdef{persistence/excavator_D}{tides_f1_on}{0.789}{}{2}
\resultdef{persistence/excavator_D}{tides_lnn}{0.269}{}{2}
\resultdef{persistence/excavator_D}{tides_ratio}{1.00}{}{2}
\resultdef{persistence/jeep_C}{tides_auc_g2s}{0.887}{}{2}
\resultdef{persistence/jeep_C}{tides_auc_s2g}{0.883}{}{2}
\resultdef{persistence/jeep_C}{tides_f1}{0.822}{}{2}
\resultdef{persistence/jeep_C}{tides_f1_off}{0.816}{}{2}
\resultdef{persistence/jeep_C}{tides_f1_on}{0.829}{}{2}
\resultdef{persistence/jeep_C}{tides_lnn}{0.239}{}{2}
\resultdef{persistence/jeep_C}{tides_ratio}{1.03}{}{2}
\resultdef{persistence/jeep_posefix}{tides_auc_g2s}{0.887}{}{2}
\resultdef{persistence/jeep_posefix}{tides_auc_s2g}{0.885}{}{2}
\resultdef{persistence/jeep_posefix}{tides_f1}{0.823}{}{2}
\resultdef{persistence/jeep_posefix}{tides_f1_off}{0.816}{}{2}
\resultdef{persistence/jeep_posefix}{tides_f1_on}{0.830}{}{2}
\resultdef{persistence/jeep_posefix}{tides_lnn}{0.238}{}{2}
\resultdef{persistence/jeep_posefix}{tides_ratio}{1.00}{}{2}
\resultdef{persistence/sunflower_C}{tides_auc_g2s}{0.885}{}{2}
\resultdef{persistence/sunflower_C}{tides_auc_s2g}{0.884}{}{2}
\resultdef{persistence/sunflower_C}{tides_f1}{0.833}{}{2}
\resultdef{persistence/sunflower_C}{tides_f1_off}{0.825}{}{2}
\resultdef{persistence/sunflower_C}{tides_f1_on}{0.840}{}{2}
\resultdef{persistence/sunflower_C}{tides_lnn}{0.240}{}{2}
\resultdef{persistence/sunflower_C}{tides_ratio}{1.00}{}{2}
\resultdef{poseref/ref/L_bird_C_bases-F10-fin-vficbmnet_large_bsergb}{lpips}{0.067}{}{1}
\resultdef{poseref/ref/L_bird_C_bases-F10-fin-vficbmnet_large_bsergb}{mask_lpips}{0.136}{}{1}
\resultdef{poseref/ref/L_bird_C_bases-F10-fin-vficbmnet_large_bsergb}{mask_psnr}{29.20}{}{1}
\resultdef{poseref/ref/L_bird_C_bases-F10-fin-vficbmnet_large_bsergb}{mask_ssim}{0.825}{}{1}
\resultdef{poseref/ref/L_bird_C_bases-F10-fin-vficbmnet_large_bsergb}{mid_lpips}{0.067}{}{1}
\resultdef{poseref/ref/L_bird_C_bases-F10-fin-vficbmnet_large_bsergb}{mid_mask_lpips}{0.141}{}{1}
\resultdef{poseref/ref/L_bird_C_bases-F10-fin-vficbmnet_large_bsergb}{mid_mask_psnr}{28.54}{}{1}
\resultdef{poseref/ref/L_bird_C_bases-F10-fin-vficbmnet_large_bsergb}{mid_mask_ssim}{0.823}{}{1}
\resultdef{poseref/ref/L_bird_C_bases-F10-fin-vficbmnet_large_bsergb}{mid_psnr}{34.16}{}{1}
\resultdef{poseref/ref/L_bird_C_bases-F10-fin-vficbmnet_large_bsergb}{mid_ssim}{0.908}{}{1}
\resultdef{poseref/ref/L_bird_C_bases-F10-fin-vficbmnet_large_bsergb}{psnr}{34.45}{}{1}
\resultdef{poseref/ref/L_bird_C_bases-F10-fin-vficbmnet_large_bsergb}{rot_med_deg}{0.10}{}{1}
\resultdef{poseref/ref/L_bird_C_bases-F10-fin-vficbmnet_large_bsergb}{ssim}{0.908}{}{1}
\resultdef{poseref/ref/L_bird_C_bases-F10-fin-vfitimelens}{lpips}{0.064}{}{1}
\resultdef{poseref/ref/L_bird_C_bases-F10-fin-vfitimelens}{mask_lpips}{0.136}{}{1}
\resultdef{poseref/ref/L_bird_C_bases-F10-fin-vfitimelens}{mask_psnr}{28.37}{}{1}
\resultdef{poseref/ref/L_bird_C_bases-F10-fin-vfitimelens}{mask_ssim}{0.817}{}{1}
\resultdef{poseref/ref/L_bird_C_bases-F10-fin-vfitimelens}{mid_lpips}{0.066}{}{1}
\resultdef{poseref/ref/L_bird_C_bases-F10-fin-vfitimelens}{mid_mask_lpips}{0.143}{}{1}
\resultdef{poseref/ref/L_bird_C_bases-F10-fin-vfitimelens}{mid_mask_psnr}{27.66}{}{1}
\resultdef{poseref/ref/L_bird_C_bases-F10-fin-vfitimelens}{mid_mask_ssim}{0.815}{}{1}
\resultdef{poseref/ref/L_bird_C_bases-F10-fin-vfitimelens}{mid_psnr}{33.71}{}{1}
\resultdef{poseref/ref/L_bird_C_bases-F10-fin-vfitimelens}{mid_ssim}{0.907}{}{1}
\resultdef{poseref/ref/L_bird_C_bases-F10-fin-vfitimelens}{psnr}{34.11}{}{1}
\resultdef{poseref/ref/L_bird_C_bases-F10-fin-vfitimelens}{rot_med_deg}{0.10}{}{1}
\resultdef{poseref/ref/L_bird_C_bases-F10-fin-vfitimelens}{ssim}{0.908}{}{1}
\resultdef{poseref/ref/bird_C_bases-F10-fin}{lpips}{0.061}{0.001}{3}
\resultdef{poseref/ref/bird_C_bases-F10-fin}{mask_lpips}{0.127}{0.003}{3}
\resultdef{poseref/ref/bird_C_bases-F10-fin}{mask_psnr}{27.39}{0.12}{3}
\resultdef{poseref/ref/bird_C_bases-F10-fin}{mask_ssim}{0.789}{0.001}{3}
\resultdef{poseref/ref/bird_C_bases-F10-fin}{mid_lpips}{0.069}{0.001}{3}
\resultdef{poseref/ref/bird_C_bases-F10-fin}{mid_mask_lpips}{0.150}{0.003}{3}
\resultdef{poseref/ref/bird_C_bases-F10-fin}{mid_mask_psnr}{26.10}{0.08}{3}
\resultdef{poseref/ref/bird_C_bases-F10-fin}{mid_mask_ssim}{0.775}{0.001}{3}
\resultdef{poseref/ref/bird_C_bases-F10-fin}{mid_psnr}{32.29}{0.03}{3}
\resultdef{poseref/ref/bird_C_bases-F10-fin}{mid_ssim}{0.900}{0.000}{3}
\resultdef{poseref/ref/bird_C_bases-F10-fin}{psnr}{33.24}{0.05}{3}
\resultdef{poseref/ref/bird_C_bases-F10-fin}{rot_med_deg}{0.10}{0.00}{3}
\resultdef{poseref/ref/bird_C_bases-F10-fin}{ssim}{0.903}{0.000}{3}
\resultdef{poseref/ref/bird_C_ed3dgs30k-drop10}{lpips}{0.078}{0.005}{2}
\resultdef{poseref/ref/bird_C_ed3dgs30k-drop10}{mask_lpips}{0.189}{0.013}{2}
\resultdef{poseref/ref/bird_C_ed3dgs30k-drop10}{mask_psnr}{25.05}{1.06}{2}
\resultdef{poseref/ref/bird_C_ed3dgs30k-drop10}{mask_ssim}{0.747}{0.016}{2}
\resultdef{poseref/ref/bird_C_ed3dgs30k-drop10}{mid_lpips}{0.087}{0.005}{2}
\resultdef{poseref/ref/bird_C_ed3dgs30k-drop10}{mid_mask_lpips}{0.216}{0.012}{2}
\resultdef{poseref/ref/bird_C_ed3dgs30k-drop10}{mid_mask_psnr}{24.18}{0.97}{2}
\resultdef{poseref/ref/bird_C_ed3dgs30k-drop10}{mid_mask_ssim}{0.740}{0.014}{2}
\resultdef{poseref/ref/bird_C_ed3dgs30k-drop10}{mid_psnr}{31.24}{0.75}{2}
\resultdef{poseref/ref/bird_C_ed3dgs30k-drop10}{mid_ssim}{0.894}{0.002}{2}
\resultdef{poseref/ref/bird_C_ed3dgs30k-drop10}{psnr}{31.90}{0.78}{2}
\resultdef{poseref/ref/bird_C_ed3dgs30k-drop10}{rot_med_deg}{0.12}{0.00}{2}
\resultdef{poseref/ref/bird_C_ed3dgs30k-drop10}{ssim}{0.896}{0.003}{2}
\resultdef{poseref/ref/excavator_C_bases-F10-fin}{lpips}{0.093}{0.002}{2}
\resultdef{poseref/ref/excavator_C_bases-F10-fin}{mask_lpips}{0.131}{0.002}{2}
\resultdef{poseref/ref/excavator_C_bases-F10-fin}{mask_psnr}{26.81}{0.09}{2}
\resultdef{poseref/ref/excavator_C_bases-F10-fin}{mask_ssim}{0.802}{0.002}{2}
\resultdef{poseref/ref/excavator_C_bases-F10-fin}{mid_lpips}{0.107}{0.003}{2}
\resultdef{poseref/ref/excavator_C_bases-F10-fin}{mid_mask_lpips}{0.153}{0.002}{2}
\resultdef{poseref/ref/excavator_C_bases-F10-fin}{mid_mask_psnr}{25.56}{0.10}{2}
\resultdef{poseref/ref/excavator_C_bases-F10-fin}{mid_mask_ssim}{0.779}{0.002}{2}
\resultdef{poseref/ref/excavator_C_bases-F10-fin}{mid_psnr}{30.53}{0.11}{2}
\resultdef{poseref/ref/excavator_C_bases-F10-fin}{mid_ssim}{0.906}{0.002}{2}
\resultdef{poseref/ref/excavator_C_bases-F10-fin}{psnr}{31.60}{0.11}{2}
\resultdef{poseref/ref/excavator_C_bases-F10-fin}{rot_med_deg}{0.05}{0.00}{2}
\resultdef{poseref/ref/excavator_C_bases-F10-fin}{ssim}{0.914}{0.001}{2}
\resultdef{poseref/ref/excavator_C_ed3dgs30k-drop10}{lpips}{0.101}{0.002}{2}
\resultdef{poseref/ref/excavator_C_ed3dgs30k-drop10}{mask_lpips}{0.148}{0.002}{2}
\resultdef{poseref/ref/excavator_C_ed3dgs30k-drop10}{mask_psnr}{25.93}{0.07}{2}
\resultdef{poseref/ref/excavator_C_ed3dgs30k-drop10}{mask_ssim}{0.791}{0.003}{2}
\resultdef{poseref/ref/excavator_C_ed3dgs30k-drop10}{mid_lpips}{0.113}{0.001}{2}
\resultdef{poseref/ref/excavator_C_ed3dgs30k-drop10}{mid_mask_lpips}{0.165}{0.005}{2}
\resultdef{poseref/ref/excavator_C_ed3dgs30k-drop10}{mid_mask_psnr}{25.10}{0.18}{2}
\resultdef{poseref/ref/excavator_C_ed3dgs30k-drop10}{mid_mask_ssim}{0.777}{0.005}{2}
\resultdef{poseref/ref/excavator_C_ed3dgs30k-drop10}{mid_psnr}{29.98}{0.01}{2}
\resultdef{poseref/ref/excavator_C_ed3dgs30k-drop10}{mid_ssim}{0.908}{0.001}{2}
\resultdef{poseref/ref/excavator_C_ed3dgs30k-drop10}{psnr}{30.74}{0.04}{2}
\resultdef{poseref/ref/excavator_C_ed3dgs30k-drop10}{rot_med_deg}{0.05}{0.00}{2}
\resultdef{poseref/ref/excavator_C_ed3dgs30k-drop10}{ssim}{0.913}{0.001}{2}
\resultdef{poseref/ref/jeep_C_ed3dgs30k-posefix-drop10}{lpips}{0.062}{0.001}{2}
\resultdef{poseref/ref/jeep_C_ed3dgs30k-posefix-drop10}{mask_lpips}{0.148}{0.004}{2}
\resultdef{poseref/ref/jeep_C_ed3dgs30k-posefix-drop10}{mask_psnr}{26.00}{0.13}{2}
\resultdef{poseref/ref/jeep_C_ed3dgs30k-posefix-drop10}{mask_ssim}{0.747}{0.006}{2}
\resultdef{poseref/ref/jeep_C_ed3dgs30k-posefix-drop10}{mid_lpips}{0.066}{0.001}{2}
\resultdef{poseref/ref/jeep_C_ed3dgs30k-posefix-drop10}{mid_mask_lpips}{0.157}{0.005}{2}
\resultdef{poseref/ref/jeep_C_ed3dgs30k-posefix-drop10}{mid_mask_psnr}{25.61}{0.18}{2}
\resultdef{poseref/ref/jeep_C_ed3dgs30k-posefix-drop10}{mid_mask_ssim}{0.733}{0.008}{2}
\resultdef{poseref/ref/jeep_C_ed3dgs30k-posefix-drop10}{mid_psnr}{30.86}{0.07}{2}
\resultdef{poseref/ref/jeep_C_ed3dgs30k-posefix-drop10}{mid_ssim}{0.881}{0.001}{2}
\resultdef{poseref/ref/jeep_C_ed3dgs30k-posefix-drop10}{psnr}{31.27}{0.08}{2}
\resultdef{poseref/ref/jeep_C_ed3dgs30k-posefix-drop10}{rot_med_deg}{0.06}{0.00}{2}
\resultdef{poseref/ref/jeep_C_ed3dgs30k-posefix-drop10}{ssim}{0.885}{0.001}{2}
\resultdef{poseref/ref/jeep_posefix_C_bases-F10-fin}{lpips}{0.055}{0.001}{2}
\resultdef{poseref/ref/jeep_posefix_C_bases-F10-fin}{mask_lpips}{0.126}{0.000}{2}
\resultdef{poseref/ref/jeep_posefix_C_bases-F10-fin}{mask_psnr}{26.12}{0.04}{2}
\resultdef{poseref/ref/jeep_posefix_C_bases-F10-fin}{mask_ssim}{0.759}{0.000}{2}
\resultdef{poseref/ref/jeep_posefix_C_bases-F10-fin}{mid_lpips}{0.059}{0.000}{2}
\resultdef{poseref/ref/jeep_posefix_C_bases-F10-fin}{mid_mask_lpips}{0.136}{0.002}{2}
\resultdef{poseref/ref/jeep_posefix_C_bases-F10-fin}{mid_mask_psnr}{25.43}{0.12}{2}
\resultdef{poseref/ref/jeep_posefix_C_bases-F10-fin}{mid_mask_ssim}{0.739}{0.004}{2}
\resultdef{poseref/ref/jeep_posefix_C_bases-F10-fin}{mid_psnr}{30.69}{0.05}{2}
\resultdef{poseref/ref/jeep_posefix_C_bases-F10-fin}{mid_ssim}{0.883}{0.000}{2}
\resultdef{poseref/ref/jeep_posefix_C_bases-F10-fin}{psnr}{31.32}{0.01}{2}
\resultdef{poseref/ref/jeep_posefix_C_bases-F10-fin}{rot_med_deg}{0.06}{0.01}{2}
\resultdef{poseref/ref/jeep_posefix_C_bases-F10-fin}{ssim}{0.888}{0.000}{2}
\resultdef{poseref/ref/sunflower_C_bases-F10-fin}{lpips}{0.053}{0.002}{2}
\resultdef{poseref/ref/sunflower_C_bases-F10-fin}{mask_lpips}{0.080}{0.009}{2}
\resultdef{poseref/ref/sunflower_C_bases-F10-fin}{mask_psnr}{24.30}{0.36}{2}
\resultdef{poseref/ref/sunflower_C_bases-F10-fin}{mask_ssim}{0.783}{0.006}{2}
\resultdef{poseref/ref/sunflower_C_bases-F10-fin}{mid_lpips}{0.061}{0.003}{2}
\resultdef{poseref/ref/sunflower_C_bases-F10-fin}{mid_mask_lpips}{0.098}{0.012}{2}
\resultdef{poseref/ref/sunflower_C_bases-F10-fin}{mid_mask_psnr}{22.90}{0.41}{2}
\resultdef{poseref/ref/sunflower_C_bases-F10-fin}{mid_mask_ssim}{0.764}{0.006}{2}
\resultdef{poseref/ref/sunflower_C_bases-F10-fin}{mid_psnr}{29.53}{0.19}{2}
\resultdef{poseref/ref/sunflower_C_bases-F10-fin}{mid_ssim}{0.893}{0.001}{2}
\resultdef{poseref/ref/sunflower_C_bases-F10-fin}{psnr}{30.35}{0.15}{2}
\resultdef{poseref/ref/sunflower_C_bases-F10-fin}{rot_med_deg}{0.05}{0.00}{2}
\resultdef{poseref/ref/sunflower_C_bases-F10-fin}{ssim}{0.896}{0.001}{2}
\resultdef{poseref/ref/sunflower_C_ed3dgs30k-drop10}{lpips}{0.110}{0.000}{2}
\resultdef{poseref/ref/sunflower_C_ed3dgs30k-drop10}{mask_lpips}{0.199}{0.004}{2}
\resultdef{poseref/ref/sunflower_C_ed3dgs30k-drop10}{mask_psnr}{19.82}{0.13}{2}
\resultdef{poseref/ref/sunflower_C_ed3dgs30k-drop10}{mask_ssim}{0.677}{0.002}{2}
\resultdef{poseref/ref/sunflower_C_ed3dgs30k-drop10}{mid_lpips}{0.121}{0.001}{2}
\resultdef{poseref/ref/sunflower_C_ed3dgs30k-drop10}{mid_mask_lpips}{0.214}{0.005}{2}
\resultdef{poseref/ref/sunflower_C_ed3dgs30k-drop10}{mid_mask_psnr}{19.74}{0.09}{2}
\resultdef{poseref/ref/sunflower_C_ed3dgs30k-drop10}{mid_mask_ssim}{0.684}{0.001}{2}
\resultdef{poseref/ref/sunflower_C_ed3dgs30k-drop10}{mid_psnr}{26.97}{0.02}{2}
\resultdef{poseref/ref/sunflower_C_ed3dgs30k-drop10}{mid_ssim}{0.875}{0.001}{2}
\resultdef{poseref/ref/sunflower_C_ed3dgs30k-drop10}{psnr}{27.16}{0.02}{2}
\resultdef{poseref/ref/sunflower_C_ed3dgs30k-drop10}{rot_med_deg}{0.07}{0.01}{2}
\resultdef{poseref/ref/sunflower_C_ed3dgs30k-drop10}{ssim}{0.876}{0.000}{2}
\resultdef{poseref/std/L_bird_C_bases-F10-fin-vficbmnet_large_bsergb}{lpips}{0.069}{}{1}
\resultdef{poseref/std/L_bird_C_bases-F10-fin-vficbmnet_large_bsergb}{mask_lpips}{0.141}{}{1}
\resultdef{poseref/std/L_bird_C_bases-F10-fin-vficbmnet_large_bsergb}{mask_psnr}{27.50}{}{1}
\resultdef{poseref/std/L_bird_C_bases-F10-fin-vficbmnet_large_bsergb}{mask_ssim}{0.790}{}{1}
\resultdef{poseref/std/L_bird_C_bases-F10-fin-vficbmnet_large_bsergb}{mid_lpips}{0.070}{}{1}
\resultdef{poseref/std/L_bird_C_bases-F10-fin-vficbmnet_large_bsergb}{mid_mask_lpips}{0.147}{}{1}
\resultdef{poseref/std/L_bird_C_bases-F10-fin-vficbmnet_large_bsergb}{mid_mask_psnr}{26.49}{}{1}
\resultdef{poseref/std/L_bird_C_bases-F10-fin-vficbmnet_large_bsergb}{mid_mask_ssim}{0.778}{}{1}
\resultdef{poseref/std/L_bird_C_bases-F10-fin-vficbmnet_large_bsergb}{mid_psnr}{32.31}{}{1}
\resultdef{poseref/std/L_bird_C_bases-F10-fin-vficbmnet_large_bsergb}{mid_ssim}{0.895}{}{1}
\resultdef{poseref/std/L_bird_C_bases-F10-fin-vficbmnet_large_bsergb}{psnr}{32.93}{}{1}
\resultdef{poseref/std/L_bird_C_bases-F10-fin-vficbmnet_large_bsergb}{rot_med_deg}{0.10}{}{1}
\resultdef{poseref/std/L_bird_C_bases-F10-fin-vficbmnet_large_bsergb}{ssim}{0.898}{}{1}
\resultdef{poseref/std/L_bird_C_bases-F10-fin-vfitimelens}{lpips}{0.067}{}{1}
\resultdef{poseref/std/L_bird_C_bases-F10-fin-vfitimelens}{mask_lpips}{0.141}{}{1}
\resultdef{poseref/std/L_bird_C_bases-F10-fin-vfitimelens}{mask_psnr}{26.99}{}{1}
\resultdef{poseref/std/L_bird_C_bases-F10-fin-vfitimelens}{mask_ssim}{0.788}{}{1}
\resultdef{poseref/std/L_bird_C_bases-F10-fin-vfitimelens}{mid_lpips}{0.069}{}{1}
\resultdef{poseref/std/L_bird_C_bases-F10-fin-vfitimelens}{mid_mask_lpips}{0.149}{}{1}
\resultdef{poseref/std/L_bird_C_bases-F10-fin-vfitimelens}{mid_mask_psnr}{26.00}{}{1}
\resultdef{poseref/std/L_bird_C_bases-F10-fin-vfitimelens}{mid_mask_ssim}{0.778}{}{1}
\resultdef{poseref/std/L_bird_C_bases-F10-fin-vfitimelens}{mid_psnr}{31.95}{}{1}
\resultdef{poseref/std/L_bird_C_bases-F10-fin-vfitimelens}{mid_ssim}{0.894}{}{1}
\resultdef{poseref/std/L_bird_C_bases-F10-fin-vfitimelens}{psnr}{32.62}{}{1}
\resultdef{poseref/std/L_bird_C_bases-F10-fin-vfitimelens}{rot_med_deg}{0.10}{}{1}
\resultdef{poseref/std/L_bird_C_bases-F10-fin-vfitimelens}{ssim}{0.897}{}{1}
\resultdef{poseref/std/bird_C_bases-F10-fin}{lpips}{0.063}{0.001}{3}
\resultdef{poseref/std/bird_C_bases-F10-fin}{mask_lpips}{0.132}{0.004}{3}
\resultdef{poseref/std/bird_C_bases-F10-fin}{mask_psnr}{25.98}{0.20}{3}
\resultdef{poseref/std/bird_C_bases-F10-fin}{mask_ssim}{0.754}{0.003}{3}
\resultdef{poseref/std/bird_C_bases-F10-fin}{mid_lpips}{0.071}{0.001}{3}
\resultdef{poseref/std/bird_C_bases-F10-fin}{mid_mask_lpips}{0.156}{0.004}{3}
\resultdef{poseref/std/bird_C_bases-F10-fin}{mid_mask_psnr}{24.63}{0.12}{3}
\resultdef{poseref/std/bird_C_bases-F10-fin}{mid_mask_ssim}{0.734}{0.003}{3}
\resultdef{poseref/std/bird_C_bases-F10-fin}{mid_psnr}{31.30}{0.06}{3}
\resultdef{poseref/std/bird_C_bases-F10-fin}{mid_ssim}{0.893}{0.000}{3}
\resultdef{poseref/std/bird_C_bases-F10-fin}{psnr}{32.34}{0.10}{3}
\resultdef{poseref/std/bird_C_bases-F10-fin}{rot_med_deg}{0.10}{0.00}{3}
\resultdef{poseref/std/bird_C_bases-F10-fin}{ssim}{0.898}{0.000}{3}
\resultdef{poseref/std/bird_C_ed3dgs30k-drop10}{lpips}{0.080}{0.005}{2}
\resultdef{poseref/std/bird_C_ed3dgs30k-drop10}{mask_lpips}{0.193}{0.013}{2}
\resultdef{poseref/std/bird_C_ed3dgs30k-drop10}{mask_psnr}{24.41}{0.72}{2}
\resultdef{poseref/std/bird_C_ed3dgs30k-drop10}{mask_ssim}{0.735}{0.007}{2}
\resultdef{poseref/std/bird_C_ed3dgs30k-drop10}{mid_lpips}{0.088}{0.005}{2}
\resultdef{poseref/std/bird_C_ed3dgs30k-drop10}{mid_mask_lpips}{0.218}{0.011}{2}
\resultdef{poseref/std/bird_C_ed3dgs30k-drop10}{mid_mask_psnr}{23.51}{0.63}{2}
\resultdef{poseref/std/bird_C_ed3dgs30k-drop10}{mid_mask_ssim}{0.725}{0.005}{2}
\resultdef{poseref/std/bird_C_ed3dgs30k-drop10}{mid_psnr}{30.69}{0.51}{2}
\resultdef{poseref/std/bird_C_ed3dgs30k-drop10}{mid_ssim}{0.891}{0.001}{2}
\resultdef{poseref/std/bird_C_ed3dgs30k-drop10}{psnr}{31.37}{0.60}{2}
\resultdef{poseref/std/bird_C_ed3dgs30k-drop10}{rot_med_deg}{0.12}{0.00}{2}
\resultdef{poseref/std/bird_C_ed3dgs30k-drop10}{ssim}{0.894}{0.001}{2}
\resultdef{poseref/std/excavator_C_bases-F10-fin}{lpips}{0.094}{0.002}{2}
\resultdef{poseref/std/excavator_C_bases-F10-fin}{mask_lpips}{0.131}{0.002}{2}
\resultdef{poseref/std/excavator_C_bases-F10-fin}{mask_psnr}{26.62}{0.08}{2}
\resultdef{poseref/std/excavator_C_bases-F10-fin}{mask_ssim}{0.799}{0.002}{2}
\resultdef{poseref/std/excavator_C_bases-F10-fin}{mid_lpips}{0.107}{0.003}{2}
\resultdef{poseref/std/excavator_C_bases-F10-fin}{mid_mask_lpips}{0.153}{0.002}{2}
\resultdef{poseref/std/excavator_C_bases-F10-fin}{mid_mask_psnr}{25.45}{0.08}{2}
\resultdef{poseref/std/excavator_C_bases-F10-fin}{mid_mask_ssim}{0.777}{0.002}{2}
\resultdef{poseref/std/excavator_C_bases-F10-fin}{mid_psnr}{30.42}{0.10}{2}
\resultdef{poseref/std/excavator_C_bases-F10-fin}{mid_ssim}{0.905}{0.002}{2}
\resultdef{poseref/std/excavator_C_bases-F10-fin}{psnr}{31.43}{0.10}{2}
\resultdef{poseref/std/excavator_C_bases-F10-fin}{rot_med_deg}{0.05}{0.00}{2}
\resultdef{poseref/std/excavator_C_bases-F10-fin}{ssim}{0.913}{0.001}{2}
\resultdef{poseref/std/excavator_C_ed3dgs30k-drop10}{lpips}{0.102}{0.002}{2}
\resultdef{poseref/std/excavator_C_ed3dgs30k-drop10}{mask_lpips}{0.149}{0.002}{2}
\resultdef{poseref/std/excavator_C_ed3dgs30k-drop10}{mask_psnr}{25.80}{0.06}{2}
\resultdef{poseref/std/excavator_C_ed3dgs30k-drop10}{mask_ssim}{0.790}{0.003}{2}
\resultdef{poseref/std/excavator_C_ed3dgs30k-drop10}{mid_lpips}{0.113}{0.001}{2}
\resultdef{poseref/std/excavator_C_ed3dgs30k-drop10}{mid_mask_lpips}{0.165}{0.005}{2}
\resultdef{poseref/std/excavator_C_ed3dgs30k-drop10}{mid_mask_psnr}{25.00}{0.21}{2}
\resultdef{poseref/std/excavator_C_ed3dgs30k-drop10}{mid_mask_ssim}{0.776}{0.005}{2}
\resultdef{poseref/std/excavator_C_ed3dgs30k-drop10}{mid_psnr}{29.89}{0.03}{2}
\resultdef{poseref/std/excavator_C_ed3dgs30k-drop10}{mid_ssim}{0.908}{0.001}{2}
\resultdef{poseref/std/excavator_C_ed3dgs30k-drop10}{psnr}{30.63}{0.05}{2}
\resultdef{poseref/std/excavator_C_ed3dgs30k-drop10}{rot_med_deg}{0.05}{0.00}{2}
\resultdef{poseref/std/excavator_C_ed3dgs30k-drop10}{ssim}{0.913}{0.001}{2}
\resultdef{poseref/std/jeep_C_ed3dgs30k-posefix-drop10}{lpips}{0.063}{0.001}{2}
\resultdef{poseref/std/jeep_C_ed3dgs30k-posefix-drop10}{mask_lpips}{0.150}{0.004}{2}
\resultdef{poseref/std/jeep_C_ed3dgs30k-posefix-drop10}{mask_psnr}{25.53}{0.09}{2}
\resultdef{poseref/std/jeep_C_ed3dgs30k-posefix-drop10}{mask_ssim}{0.732}{0.005}{2}
\resultdef{poseref/std/jeep_C_ed3dgs30k-posefix-drop10}{mid_lpips}{0.067}{0.001}{2}
\resultdef{poseref/std/jeep_C_ed3dgs30k-posefix-drop10}{mid_mask_lpips}{0.159}{0.004}{2}
\resultdef{poseref/std/jeep_C_ed3dgs30k-posefix-drop10}{mid_mask_psnr}{25.07}{0.12}{2}
\resultdef{poseref/std/jeep_C_ed3dgs30k-posefix-drop10}{mid_mask_ssim}{0.715}{0.007}{2}
\resultdef{poseref/std/jeep_C_ed3dgs30k-posefix-drop10}{mid_psnr}{30.24}{0.08}{2}
\resultdef{poseref/std/jeep_C_ed3dgs30k-posefix-drop10}{mid_ssim}{0.877}{0.001}{2}
\resultdef{poseref/std/jeep_C_ed3dgs30k-posefix-drop10}{psnr}{30.70}{0.08}{2}
\resultdef{poseref/std/jeep_C_ed3dgs30k-posefix-drop10}{rot_med_deg}{0.06}{0.00}{2}
\resultdef{poseref/std/jeep_C_ed3dgs30k-posefix-drop10}{ssim}{0.881}{0.001}{2}
\resultdef{poseref/std/jeep_posefix_C_bases-F10-fin}{lpips}{0.057}{0.001}{2}
\resultdef{poseref/std/jeep_posefix_C_bases-F10-fin}{mask_lpips}{0.130}{0.001}{2}
\resultdef{poseref/std/jeep_posefix_C_bases-F10-fin}{mask_psnr}{25.45}{0.11}{2}
\resultdef{poseref/std/jeep_posefix_C_bases-F10-fin}{mask_ssim}{0.732}{0.003}{2}
\resultdef{poseref/std/jeep_posefix_C_bases-F10-fin}{mid_lpips}{0.061}{0.000}{2}
\resultdef{poseref/std/jeep_posefix_C_bases-F10-fin}{mid_mask_lpips}{0.140}{0.001}{2}
\resultdef{poseref/std/jeep_posefix_C_bases-F10-fin}{mid_mask_psnr}{24.76}{0.16}{2}
\resultdef{poseref/std/jeep_posefix_C_bases-F10-fin}{mid_mask_ssim}{0.710}{0.005}{2}
\resultdef{poseref/std/jeep_posefix_C_bases-F10-fin}{mid_psnr}{29.91}{0.04}{2}
\resultdef{poseref/std/jeep_posefix_C_bases-F10-fin}{mid_ssim}{0.875}{0.001}{2}
\resultdef{poseref/std/jeep_posefix_C_bases-F10-fin}{psnr}{30.58}{0.02}{2}
\resultdef{poseref/std/jeep_posefix_C_bases-F10-fin}{rot_med_deg}{0.06}{0.01}{2}
\resultdef{poseref/std/jeep_posefix_C_bases-F10-fin}{ssim}{0.881}{0.000}{2}
\resultdef{poseref/std/sunflower_C_bases-F10-fin}{lpips}{0.053}{0.002}{2}
\resultdef{poseref/std/sunflower_C_bases-F10-fin}{mask_lpips}{0.080}{0.009}{2}
\resultdef{poseref/std/sunflower_C_bases-F10-fin}{mask_psnr}{24.19}{0.35}{2}
\resultdef{poseref/std/sunflower_C_bases-F10-fin}{mask_ssim}{0.780}{0.006}{2}
\resultdef{poseref/std/sunflower_C_bases-F10-fin}{mid_lpips}{0.062}{0.003}{2}
\resultdef{poseref/std/sunflower_C_bases-F10-fin}{mid_mask_lpips}{0.099}{0.012}{2}
\resultdef{poseref/std/sunflower_C_bases-F10-fin}{mid_mask_psnr}{22.81}{0.39}{2}
\resultdef{poseref/std/sunflower_C_bases-F10-fin}{mid_mask_ssim}{0.760}{0.006}{2}
\resultdef{poseref/std/sunflower_C_bases-F10-fin}{mid_psnr}{29.33}{0.18}{2}
\resultdef{poseref/std/sunflower_C_bases-F10-fin}{mid_ssim}{0.891}{0.001}{2}
\resultdef{poseref/std/sunflower_C_bases-F10-fin}{psnr}{30.14}{0.14}{2}
\resultdef{poseref/std/sunflower_C_bases-F10-fin}{rot_med_deg}{0.05}{0.00}{2}
\resultdef{poseref/std/sunflower_C_bases-F10-fin}{ssim}{0.894}{0.001}{2}
\resultdef{poseref/std/sunflower_C_ed3dgs30k-drop10}{lpips}{0.112}{0.000}{2}
\resultdef{poseref/std/sunflower_C_ed3dgs30k-drop10}{mask_lpips}{0.203}{0.003}{2}
\resultdef{poseref/std/sunflower_C_ed3dgs30k-drop10}{mask_psnr}{19.73}{0.12}{2}
\resultdef{poseref/std/sunflower_C_ed3dgs30k-drop10}{mask_ssim}{0.676}{0.002}{2}
\resultdef{poseref/std/sunflower_C_ed3dgs30k-drop10}{mid_lpips}{0.122}{0.001}{2}
\resultdef{poseref/std/sunflower_C_ed3dgs30k-drop10}{mid_mask_lpips}{0.215}{0.004}{2}
\resultdef{poseref/std/sunflower_C_ed3dgs30k-drop10}{mid_mask_psnr}{19.71}{0.08}{2}
\resultdef{poseref/std/sunflower_C_ed3dgs30k-drop10}{mid_mask_ssim}{0.683}{0.001}{2}
\resultdef{poseref/std/sunflower_C_ed3dgs30k-drop10}{mid_psnr}{26.85}{0.02}{2}
\resultdef{poseref/std/sunflower_C_ed3dgs30k-drop10}{mid_ssim}{0.873}{0.001}{2}
\resultdef{poseref/std/sunflower_C_ed3dgs30k-drop10}{psnr}{27.00}{0.00}{2}
\resultdef{poseref/std/sunflower_C_ed3dgs30k-drop10}{rot_med_deg}{0.07}{0.01}{2}
\resultdef{poseref/std/sunflower_C_ed3dgs30k-drop10}{ssim}{0.874}{0.000}{2}
\resultdef{pseudo/bird_D_bases-F10-fin}{iter_ms_p50}{99}{}{1}
\resultdef{pseudo/bird_D_bases-F10-fin}{iter_ms_p95}{463}{}{1}
\resultdef{pseudo/bird_D_bases-F10-fin}{lpips}{0.096}{}{1}
\resultdef{pseudo/bird_D_bases-F10-fin}{mask_lpips}{0.202}{}{1}
\resultdef{pseudo/bird_D_bases-F10-fin}{mask_psnr}{23.15}{}{1}
\resultdef{pseudo/bird_D_bases-F10-fin}{mask_ssim}{0.703}{}{1}
\resultdef{pseudo/bird_D_bases-F10-fin}{mid_lpips}{0.111}{}{1}
\resultdef{pseudo/bird_D_bases-F10-fin}{mid_mask_lpips}{0.232}{}{1}
\resultdef{pseudo/bird_D_bases-F10-fin}{mid_mask_psnr}{22.71}{}{1}
\resultdef{pseudo/bird_D_bases-F10-fin}{mid_mask_ssim}{0.712}{}{1}
\resultdef{pseudo/bird_D_bases-F10-fin}{mid_psnr}{28.16}{}{1}
\resultdef{pseudo/bird_D_bases-F10-fin}{mid_ssim}{0.870}{}{1}
\resultdef{pseudo/bird_D_bases-F10-fin}{n_dynamic}{64038}{}{1}
\resultdef{pseudo/bird_D_bases-F10-fin}{n_static}{95535}{}{1}
\resultdef{pseudo/bird_D_bases-F10-fin}{psnr}{29.07}{}{1}
\resultdef{pseudo/bird_D_bases-F10-fin}{ssim}{0.876}{}{1}
\resultdef{pseudo/bird_D_bases-F10-fin}{train_minutes}{78}{}{1}
\resultdef{pseudo/bird_D_bases-F10-vfigate}{iter_ms_p50}{129}{}{1}
\resultdef{pseudo/bird_D_bases-F10-vfigate}{iter_ms_p95}{436}{}{1}
\resultdef{pseudo/bird_D_bases-F10-vfigate}{lpips}{0.079}{}{1}
\resultdef{pseudo/bird_D_bases-F10-vfigate}{mask_lpips}{0.179}{}{1}
\resultdef{pseudo/bird_D_bases-F10-vfigate}{mask_psnr}{23.84}{}{1}
\resultdef{pseudo/bird_D_bases-F10-vfigate}{mask_ssim}{0.719}{}{1}
\resultdef{pseudo/bird_D_bases-F10-vfigate}{mid_lpips}{0.091}{}{1}
\resultdef{pseudo/bird_D_bases-F10-vfigate}{mid_mask_lpips}{0.208}{}{1}
\resultdef{pseudo/bird_D_bases-F10-vfigate}{mid_mask_psnr}{23.32}{}{1}
\resultdef{pseudo/bird_D_bases-F10-vfigate}{mid_mask_ssim}{0.727}{}{1}
\resultdef{pseudo/bird_D_bases-F10-vfigate}{mid_psnr}{29.51}{}{1}
\resultdef{pseudo/bird_D_bases-F10-vfigate}{mid_ssim}{0.881}{}{1}
\resultdef{pseudo/bird_D_bases-F10-vfigate}{n_dynamic}{55964}{}{1}
\resultdef{pseudo/bird_D_bases-F10-vfigate}{n_static}{86321}{}{1}
\resultdef{pseudo/bird_D_bases-F10-vfigate}{psnr}{30.34}{}{1}
\resultdef{pseudo/bird_D_bases-F10-vfigate}{ssim}{0.885}{}{1}
\resultdef{pseudo/bird_D_bases-F10-vfigate}{train_minutes}{88}{}{1}
\resultdef{pseudo/bird_D_bases-F10-vfinone}{iter_ms_p50}{158}{}{1}
\resultdef{pseudo/bird_D_bases-F10-vfinone}{iter_ms_p95}{595}{}{1}
\resultdef{pseudo/bird_D_bases-F10-vfinone}{lpips}{0.079}{}{1}
\resultdef{pseudo/bird_D_bases-F10-vfinone}{mask_lpips}{0.181}{}{1}
\resultdef{pseudo/bird_D_bases-F10-vfinone}{mask_psnr}{23.90}{}{1}
\resultdef{pseudo/bird_D_bases-F10-vfinone}{mask_ssim}{0.722}{}{1}
\resultdef{pseudo/bird_D_bases-F10-vfinone}{mid_lpips}{0.090}{}{1}
\resultdef{pseudo/bird_D_bases-F10-vfinone}{mid_mask_lpips}{0.210}{}{1}
\resultdef{pseudo/bird_D_bases-F10-vfinone}{mid_mask_psnr}{23.49}{}{1}
\resultdef{pseudo/bird_D_bases-F10-vfinone}{mid_mask_ssim}{0.734}{}{1}
\resultdef{pseudo/bird_D_bases-F10-vfinone}{mid_psnr}{29.74}{}{1}
\resultdef{pseudo/bird_D_bases-F10-vfinone}{mid_ssim}{0.883}{}{1}
\resultdef{pseudo/bird_D_bases-F10-vfinone}{n_dynamic}{76684}{}{1}
\resultdef{pseudo/bird_D_bases-F10-vfinone}{n_static}{86725}{}{1}
\resultdef{pseudo/bird_D_bases-F10-vfinone}{psnr}{30.49}{}{1}
\resultdef{pseudo/bird_D_bases-F10-vfinone}{ssim}{0.886}{}{1}
\resultdef{pseudo/bird_D_bases-F10-vfinone}{train_minutes}{109}{}{1}
\resultdef{rayco/bird_C_bases-rayco-A+B}{iter_ms_p50}{131}{}{1}
\resultdef{rayco/bird_C_bases-rayco-A+B}{iter_ms_p95}{279}{}{1}
\resultdef{rayco/bird_C_bases-rayco-A+B}{lpips}{0.064}{}{1}
\resultdef{rayco/bird_C_bases-rayco-A+B}{mask_lpips}{0.136}{}{1}
\resultdef{rayco/bird_C_bases-rayco-A+B}{mask_psnr}{25.67}{}{1}
\resultdef{rayco/bird_C_bases-rayco-A+B}{mask_ssim}{0.750}{}{1}
\resultdef{rayco/bird_C_bases-rayco-A+B}{mid_lpips}{0.071}{}{1}
\resultdef{rayco/bird_C_bases-rayco-A+B}{mid_mask_lpips}{0.158}{}{1}
\resultdef{rayco/bird_C_bases-rayco-A+B}{mid_mask_psnr}{24.56}{}{1}
\resultdef{rayco/bird_C_bases-rayco-A+B}{mid_mask_ssim}{0.734}{}{1}
\resultdef{rayco/bird_C_bases-rayco-A+B}{mid_psnr}{31.38}{}{1}
\resultdef{rayco/bird_C_bases-rayco-A+B}{mid_ssim}{0.894}{}{1}
\resultdef{rayco/bird_C_bases-rayco-A+B}{n_dynamic}{66948}{}{1}
\resultdef{rayco/bird_C_bases-rayco-A+B}{n_static}{79491}{}{1}
\resultdef{rayco/bird_C_bases-rayco-A+B}{psnr}{32.31}{}{1}
\resultdef{rayco/bird_C_bases-rayco-A+B}{ssim}{0.898}{}{1}
\resultdef{rayco/bird_C_bases-rayco-A+B}{tides_auc_g2s}{0.607}{}{1}
\resultdef{rayco/bird_C_bases-rayco-A+B}{tides_auc_s2g}{0.934}{}{1}
\resultdef{rayco/bird_C_bases-rayco-A+B}{tides_f1}{0.665}{}{1}
\resultdef{rayco/bird_C_bases-rayco-A+B}{tides_f1_off}{0.644}{}{1}
\resultdef{rayco/bird_C_bases-rayco-A+B}{tides_f1_on}{0.686}{}{1}
\resultdef{rayco/bird_C_bases-rayco-A+B}{tides_lnn}{0.307}{}{1}
\resultdef{rayco/bird_C_bases-rayco-A+B}{tides_ratio}{0.50}{}{1}
\resultdef{rayco/bird_C_bases-rayco-A+B}{train_minutes}{71}{}{1}
\resultdef{rayco/bird_C_bases-rayco-A-medium}{iter_ms_p50}{73}{}{1}
\resultdef{rayco/bird_C_bases-rayco-A-medium}{iter_ms_p95}{130}{}{1}
\resultdef{rayco/bird_C_bases-rayco-A-medium}{lpips}{0.062}{}{1}
\resultdef{rayco/bird_C_bases-rayco-A-medium}{mask_lpips}{0.131}{}{1}
\resultdef{rayco/bird_C_bases-rayco-A-medium}{mask_psnr}{25.87}{}{1}
\resultdef{rayco/bird_C_bases-rayco-A-medium}{mask_ssim}{0.751}{}{1}
\resultdef{rayco/bird_C_bases-rayco-A-medium}{mid_lpips}{0.070}{}{1}
\resultdef{rayco/bird_C_bases-rayco-A-medium}{mid_mask_lpips}{0.154}{}{1}
\resultdef{rayco/bird_C_bases-rayco-A-medium}{mid_mask_psnr}{24.52}{}{1}
\resultdef{rayco/bird_C_bases-rayco-A-medium}{mid_mask_ssim}{0.731}{}{1}
\resultdef{rayco/bird_C_bases-rayco-A-medium}{mid_psnr}{31.33}{}{1}
\resultdef{rayco/bird_C_bases-rayco-A-medium}{mid_ssim}{0.894}{}{1}
\resultdef{rayco/bird_C_bases-rayco-A-medium}{n_dynamic}{51843}{}{1}
\resultdef{rayco/bird_C_bases-rayco-A-medium}{n_static}{65634}{}{1}
\resultdef{rayco/bird_C_bases-rayco-A-medium}{psnr}{32.37}{}{1}
\resultdef{rayco/bird_C_bases-rayco-A-medium}{ssim}{0.898}{}{1}
\resultdef{rayco/bird_C_bases-rayco-A-medium}{tides_auc_g2s}{0.612}{}{1}
\resultdef{rayco/bird_C_bases-rayco-A-medium}{tides_auc_s2g}{0.933}{}{1}
\resultdef{rayco/bird_C_bases-rayco-A-medium}{tides_f1}{0.667}{}{1}
\resultdef{rayco/bird_C_bases-rayco-A-medium}{tides_f1_off}{0.644}{}{1}
\resultdef{rayco/bird_C_bases-rayco-A-medium}{tides_f1_on}{0.690}{}{1}
\resultdef{rayco/bird_C_bases-rayco-A-medium}{tides_lnn}{0.306}{}{1}
\resultdef{rayco/bird_C_bases-rayco-A-medium}{tides_ratio}{0.51}{}{1}
\resultdef{rayco/bird_C_bases-rayco-A-medium}{train_minutes}{41}{}{1}
\resultdef{rayco/bird_C_bases-rayco-A-small}{iter_ms_p50}{116}{}{1}
\resultdef{rayco/bird_C_bases-rayco-A-small}{iter_ms_p95}{193}{}{1}
\resultdef{rayco/bird_C_bases-rayco-A-small}{lpips}{0.063}{}{1}
\resultdef{rayco/bird_C_bases-rayco-A-small}{mask_lpips}{0.133}{}{1}
\resultdef{rayco/bird_C_bases-rayco-A-small}{mask_psnr}{25.91}{}{1}
\resultdef{rayco/bird_C_bases-rayco-A-small}{mask_ssim}{0.753}{}{1}
\resultdef{rayco/bird_C_bases-rayco-A-small}{mid_lpips}{0.071}{}{1}
\resultdef{rayco/bird_C_bases-rayco-A-small}{mid_mask_lpips}{0.157}{}{1}
\resultdef{rayco/bird_C_bases-rayco-A-small}{mid_mask_psnr}{24.59}{}{1}
\resultdef{rayco/bird_C_bases-rayco-A-small}{mid_mask_ssim}{0.734}{}{1}
\resultdef{rayco/bird_C_bases-rayco-A-small}{mid_psnr}{31.28}{}{1}
\resultdef{rayco/bird_C_bases-rayco-A-small}{mid_ssim}{0.893}{}{1}
\resultdef{rayco/bird_C_bases-rayco-A-small}{n_dynamic}{43515}{}{1}
\resultdef{rayco/bird_C_bases-rayco-A-small}{n_static}{78984}{}{1}
\resultdef{rayco/bird_C_bases-rayco-A-small}{psnr}{32.30}{}{1}
\resultdef{rayco/bird_C_bases-rayco-A-small}{ssim}{0.897}{}{1}
\resultdef{rayco/bird_C_bases-rayco-A-small}{tides_auc_g2s}{0.613}{}{1}
\resultdef{rayco/bird_C_bases-rayco-A-small}{tides_auc_s2g}{0.937}{}{1}
\resultdef{rayco/bird_C_bases-rayco-A-small}{tides_f1}{0.670}{}{1}
\resultdef{rayco/bird_C_bases-rayco-A-small}{tides_f1_off}{0.649}{}{1}
\resultdef{rayco/bird_C_bases-rayco-A-small}{tides_f1_on}{0.690}{}{1}
\resultdef{rayco/bird_C_bases-rayco-A-small}{tides_lnn}{0.304}{}{1}
\resultdef{rayco/bird_C_bases-rayco-A-small}{tides_ratio}{0.51}{}{1}
\resultdef{rayco/bird_C_bases-rayco-A-small}{train_minutes}{57}{}{1}
\resultdef{rayco/bird_C_bases-rayco-B-q1}{iter_ms_p50}{137}{}{1}
\resultdef{rayco/bird_C_bases-rayco-B-q1}{iter_ms_p95}{215}{}{1}
\resultdef{rayco/bird_C_bases-rayco-B-q1}{lpips}{0.061}{}{1}
\resultdef{rayco/bird_C_bases-rayco-B-q1}{mask_lpips}{0.129}{}{1}
\resultdef{rayco/bird_C_bases-rayco-B-q1}{mask_psnr}{25.89}{}{1}
\resultdef{rayco/bird_C_bases-rayco-B-q1}{mask_ssim}{0.751}{}{1}
\resultdef{rayco/bird_C_bases-rayco-B-q1}{mid_lpips}{0.069}{}{1}
\resultdef{rayco/bird_C_bases-rayco-B-q1}{mid_mask_lpips}{0.154}{}{1}
\resultdef{rayco/bird_C_bases-rayco-B-q1}{mid_mask_psnr}{24.54}{}{1}
\resultdef{rayco/bird_C_bases-rayco-B-q1}{mid_mask_ssim}{0.730}{}{1}
\resultdef{rayco/bird_C_bases-rayco-B-q1}{mid_psnr}{31.36}{}{1}
\resultdef{rayco/bird_C_bases-rayco-B-q1}{mid_ssim}{0.894}{}{1}
\resultdef{rayco/bird_C_bases-rayco-B-q1}{n_dynamic}{47440}{}{1}
\resultdef{rayco/bird_C_bases-rayco-B-q1}{n_static}{55937}{}{1}
\resultdef{rayco/bird_C_bases-rayco-B-q1}{psnr}{32.44}{}{1}
\resultdef{rayco/bird_C_bases-rayco-B-q1}{ssim}{0.898}{}{1}
\resultdef{rayco/bird_C_bases-rayco-B-q1}{tides_auc_g2s}{0.609}{}{1}
\resultdef{rayco/bird_C_bases-rayco-B-q1}{tides_auc_s2g}{0.941}{}{1}
\resultdef{rayco/bird_C_bases-rayco-B-q1}{tides_f1}{0.668}{}{1}
\resultdef{rayco/bird_C_bases-rayco-B-q1}{tides_f1_off}{0.646}{}{1}
\resultdef{rayco/bird_C_bases-rayco-B-q1}{tides_f1_on}{0.690}{}{1}
\resultdef{rayco/bird_C_bases-rayco-B-q1}{tides_lnn}{0.303}{}{1}
\resultdef{rayco/bird_C_bases-rayco-B-q1}{tides_ratio}{0.50}{}{1}
\resultdef{rayco/bird_C_bases-rayco-B-q1}{train_minutes}{67}{}{1}
\resultdef{rayco/bird_C_bases-rayco-B-q10}{iter_ms_p50}{126}{}{1}
\resultdef{rayco/bird_C_bases-rayco-B-q10}{iter_ms_p95}{196}{}{1}
\resultdef{rayco/bird_C_bases-rayco-B-q10}{lpips}{0.062}{}{1}
\resultdef{rayco/bird_C_bases-rayco-B-q10}{mask_lpips}{0.130}{}{1}
\resultdef{rayco/bird_C_bases-rayco-B-q10}{mask_psnr}{26.01}{}{1}
\resultdef{rayco/bird_C_bases-rayco-B-q10}{mask_ssim}{0.754}{}{1}
\resultdef{rayco/bird_C_bases-rayco-B-q10}{mid_lpips}{0.070}{}{1}
\resultdef{rayco/bird_C_bases-rayco-B-q10}{mid_mask_lpips}{0.151}{}{1}
\resultdef{rayco/bird_C_bases-rayco-B-q10}{mid_mask_psnr}{24.68}{}{1}
\resultdef{rayco/bird_C_bases-rayco-B-q10}{mid_mask_ssim}{0.735}{}{1}
\resultdef{rayco/bird_C_bases-rayco-B-q10}{mid_psnr}{31.40}{}{1}
\resultdef{rayco/bird_C_bases-rayco-B-q10}{mid_ssim}{0.894}{}{1}
\resultdef{rayco/bird_C_bases-rayco-B-q10}{n_dynamic}{47222}{}{1}
\resultdef{rayco/bird_C_bases-rayco-B-q10}{n_static}{66819}{}{1}
\resultdef{rayco/bird_C_bases-rayco-B-q10}{psnr}{32.44}{}{1}
\resultdef{rayco/bird_C_bases-rayco-B-q10}{ssim}{0.898}{}{1}
\resultdef{rayco/bird_C_bases-rayco-B-q10}{tides_auc_g2s}{0.609}{}{1}
\resultdef{rayco/bird_C_bases-rayco-B-q10}{tides_auc_s2g}{0.934}{}{1}
\resultdef{rayco/bird_C_bases-rayco-B-q10}{tides_f1}{0.667}{}{1}
\resultdef{rayco/bird_C_bases-rayco-B-q10}{tides_f1_off}{0.647}{}{1}
\resultdef{rayco/bird_C_bases-rayco-B-q10}{tides_f1_on}{0.688}{}{1}
\resultdef{rayco/bird_C_bases-rayco-B-q10}{tides_lnn}{0.306}{}{1}
\resultdef{rayco/bird_C_bases-rayco-B-q10}{tides_ratio}{0.50}{}{1}
\resultdef{rayco/bird_C_bases-rayco-B-q10}{train_minutes}{61}{}{1}
\resultdef{rayco/bird_C_bases-rayco-ctrl}{iter_ms_p50}{77}{}{1}
\resultdef{rayco/bird_C_bases-rayco-ctrl}{iter_ms_p95}{113}{}{1}
\resultdef{rayco/bird_C_bases-rayco-ctrl}{lpips}{0.065}{}{1}
\resultdef{rayco/bird_C_bases-rayco-ctrl}{mask_lpips}{0.136}{}{1}
\resultdef{rayco/bird_C_bases-rayco-ctrl}{mask_psnr}{25.87}{}{1}
\resultdef{rayco/bird_C_bases-rayco-ctrl}{mask_ssim}{0.754}{}{1}
\resultdef{rayco/bird_C_bases-rayco-ctrl}{mid_lpips}{0.073}{}{1}
\resultdef{rayco/bird_C_bases-rayco-ctrl}{mid_mask_lpips}{0.158}{}{1}
\resultdef{rayco/bird_C_bases-rayco-ctrl}{mid_mask_psnr}{24.53}{}{1}
\resultdef{rayco/bird_C_bases-rayco-ctrl}{mid_mask_ssim}{0.735}{}{1}
\resultdef{rayco/bird_C_bases-rayco-ctrl}{mid_psnr}{31.28}{}{1}
\resultdef{rayco/bird_C_bases-rayco-ctrl}{mid_ssim}{0.893}{}{1}
\resultdef{rayco/bird_C_bases-rayco-ctrl}{n_dynamic}{34901}{}{1}
\resultdef{rayco/bird_C_bases-rayco-ctrl}{n_static}{83502}{}{1}
\resultdef{rayco/bird_C_bases-rayco-ctrl}{psnr}{32.26}{}{1}
\resultdef{rayco/bird_C_bases-rayco-ctrl}{ssim}{0.897}{}{1}
\resultdef{rayco/bird_C_bases-rayco-ctrl}{tides_auc_g2s}{0.610}{}{1}
\resultdef{rayco/bird_C_bases-rayco-ctrl}{tides_auc_s2g}{0.927}{}{1}
\resultdef{rayco/bird_C_bases-rayco-ctrl}{tides_f1}{0.664}{}{1}
\resultdef{rayco/bird_C_bases-rayco-ctrl}{tides_f1_off}{0.642}{}{1}
\resultdef{rayco/bird_C_bases-rayco-ctrl}{tides_f1_on}{0.685}{}{1}
\resultdef{rayco/bird_C_bases-rayco-ctrl}{tides_lnn}{0.310}{}{1}
\resultdef{rayco/bird_C_bases-rayco-ctrl}{tides_ratio}{0.51}{}{1}
\resultdef{rayco/bird_C_bases-rayco-ctrl}{train_minutes}{37}{}{1}
\resultdef{rayco/bird_D_bases-rayco-A+B}{iter_ms_p50}{184}{}{1}
\resultdef{rayco/bird_D_bases-rayco-A+B}{iter_ms_p95}{370}{}{1}
\resultdef{rayco/bird_D_bases-rayco-A+B}{lpips}{0.094}{}{1}
\resultdef{rayco/bird_D_bases-rayco-A+B}{mask_lpips}{0.206}{}{1}
\resultdef{rayco/bird_D_bases-rayco-A+B}{mask_psnr}{22.96}{}{1}
\resultdef{rayco/bird_D_bases-rayco-A+B}{mask_ssim}{0.700}{}{1}
\resultdef{rayco/bird_D_bases-rayco-A+B}{mid_lpips}{0.112}{}{1}
\resultdef{rayco/bird_D_bases-rayco-A+B}{mid_mask_lpips}{0.239}{}{1}
\resultdef{rayco/bird_D_bases-rayco-A+B}{mid_mask_psnr}{22.39}{}{1}
\resultdef{rayco/bird_D_bases-rayco-A+B}{mid_mask_ssim}{0.711}{}{1}
\resultdef{rayco/bird_D_bases-rayco-A+B}{mid_psnr}{28.13}{}{1}
\resultdef{rayco/bird_D_bases-rayco-A+B}{mid_ssim}{0.871}{}{1}
\resultdef{rayco/bird_D_bases-rayco-A+B}{n_dynamic}{69143}{}{1}
\resultdef{rayco/bird_D_bases-rayco-A+B}{n_static}{117944}{}{1}
\resultdef{rayco/bird_D_bases-rayco-A+B}{psnr}{29.24}{}{1}
\resultdef{rayco/bird_D_bases-rayco-A+B}{ssim}{0.877}{}{1}
\resultdef{rayco/bird_D_bases-rayco-A+B}{tides_auc_g2s}{0.546}{}{1}
\resultdef{rayco/bird_D_bases-rayco-A+B}{tides_auc_s2g}{0.908}{}{1}
\resultdef{rayco/bird_D_bases-rayco-A+B}{tides_f1}{0.612}{}{1}
\resultdef{rayco/bird_D_bases-rayco-A+B}{tides_f1_off}{0.589}{}{1}
\resultdef{rayco/bird_D_bases-rayco-A+B}{tides_f1_on}{0.635}{}{1}
\resultdef{rayco/bird_D_bases-rayco-A+B}{tides_lnn}{0.352}{}{1}
\resultdef{rayco/bird_D_bases-rayco-A+B}{tides_ratio}{0.44}{}{1}
\resultdef{rayco/bird_D_bases-rayco-A+B}{train_minutes}{98}{}{1}
\resultdef{rayco/bird_D_bases-rayco-A-medium}{iter_ms_p50}{116}{}{1}
\resultdef{rayco/bird_D_bases-rayco-A-medium}{iter_ms_p95}{196}{}{1}
\resultdef{rayco/bird_D_bases-rayco-A-medium}{lpips}{0.095}{}{1}
\resultdef{rayco/bird_D_bases-rayco-A-medium}{mask_lpips}{0.200}{}{1}
\resultdef{rayco/bird_D_bases-rayco-A-medium}{mask_psnr}{23.22}{}{1}
\resultdef{rayco/bird_D_bases-rayco-A-medium}{mask_ssim}{0.703}{}{1}
\resultdef{rayco/bird_D_bases-rayco-A-medium}{mid_lpips}{0.112}{}{1}
\resultdef{rayco/bird_D_bases-rayco-A-medium}{mid_mask_lpips}{0.229}{}{1}
\resultdef{rayco/bird_D_bases-rayco-A-medium}{mid_mask_psnr}{22.63}{}{1}
\resultdef{rayco/bird_D_bases-rayco-A-medium}{mid_mask_ssim}{0.712}{}{1}
\resultdef{rayco/bird_D_bases-rayco-A-medium}{mid_psnr}{28.19}{}{1}
\resultdef{rayco/bird_D_bases-rayco-A-medium}{mid_ssim}{0.870}{}{1}
\resultdef{rayco/bird_D_bases-rayco-A-medium}{n_dynamic}{56817}{}{1}
\resultdef{rayco/bird_D_bases-rayco-A-medium}{n_static}{117906}{}{1}
\resultdef{rayco/bird_D_bases-rayco-A-medium}{psnr}{29.17}{}{1}
\resultdef{rayco/bird_D_bases-rayco-A-medium}{ssim}{0.876}{}{1}
\resultdef{rayco/bird_D_bases-rayco-A-medium}{tides_auc_g2s}{0.552}{}{1}
\resultdef{rayco/bird_D_bases-rayco-A-medium}{tides_auc_s2g}{0.907}{}{1}
\resultdef{rayco/bird_D_bases-rayco-A-medium}{tides_f1}{0.615}{}{1}
\resultdef{rayco/bird_D_bases-rayco-A-medium}{tides_f1_off}{0.593}{}{1}
\resultdef{rayco/bird_D_bases-rayco-A-medium}{tides_f1_on}{0.636}{}{1}
\resultdef{rayco/bird_D_bases-rayco-A-medium}{tides_lnn}{0.349}{}{1}
\resultdef{rayco/bird_D_bases-rayco-A-medium}{tides_ratio}{0.44}{}{1}
\resultdef{rayco/bird_D_bases-rayco-A-medium}{train_minutes}{60}{}{1}
\resultdef{rayco/bird_D_bases-rayco-A-small}{iter_ms_p50}{74}{}{1}
\resultdef{rayco/bird_D_bases-rayco-A-small}{iter_ms_p95}{132}{}{1}
\resultdef{rayco/bird_D_bases-rayco-A-small}{lpips}{0.096}{}{1}
\resultdef{rayco/bird_D_bases-rayco-A-small}{mask_lpips}{0.199}{}{1}
\resultdef{rayco/bird_D_bases-rayco-A-small}{mask_psnr}{23.27}{}{1}
\resultdef{rayco/bird_D_bases-rayco-A-small}{mask_ssim}{0.705}{}{1}
\resultdef{rayco/bird_D_bases-rayco-A-small}{mid_lpips}{0.112}{}{1}
\resultdef{rayco/bird_D_bases-rayco-A-small}{mid_mask_lpips}{0.226}{}{1}
\resultdef{rayco/bird_D_bases-rayco-A-small}{mid_mask_psnr}{22.74}{}{1}
\resultdef{rayco/bird_D_bases-rayco-A-small}{mid_mask_ssim}{0.714}{}{1}
\resultdef{rayco/bird_D_bases-rayco-A-small}{mid_psnr}{28.30}{}{1}
\resultdef{rayco/bird_D_bases-rayco-A-small}{mid_ssim}{0.871}{}{1}
\resultdef{rayco/bird_D_bases-rayco-A-small}{n_dynamic}{61309}{}{1}
\resultdef{rayco/bird_D_bases-rayco-A-small}{n_static}{103267}{}{1}
\resultdef{rayco/bird_D_bases-rayco-A-small}{psnr}{29.23}{}{1}
\resultdef{rayco/bird_D_bases-rayco-A-small}{ssim}{0.876}{}{1}
\resultdef{rayco/bird_D_bases-rayco-A-small}{tides_auc_g2s}{0.555}{}{1}
\resultdef{rayco/bird_D_bases-rayco-A-small}{tides_auc_s2g}{0.902}{}{1}
\resultdef{rayco/bird_D_bases-rayco-A-small}{tides_f1}{0.616}{}{1}
\resultdef{rayco/bird_D_bases-rayco-A-small}{tides_f1_off}{0.596}{}{1}
\resultdef{rayco/bird_D_bases-rayco-A-small}{tides_f1_on}{0.637}{}{1}
\resultdef{rayco/bird_D_bases-rayco-A-small}{tides_lnn}{0.350}{}{1}
\resultdef{rayco/bird_D_bases-rayco-A-small}{tides_ratio}{0.45}{}{1}
\resultdef{rayco/bird_D_bases-rayco-A-small}{train_minutes}{41}{}{1}
\resultdef{rayco/bird_D_bases-rayco-B-q1}{iter_ms_p50}{180}{}{1}
\resultdef{rayco/bird_D_bases-rayco-B-q1}{iter_ms_p95}{269}{}{1}
\resultdef{rayco/bird_D_bases-rayco-B-q1}{lpips}{0.095}{}{1}
\resultdef{rayco/bird_D_bases-rayco-B-q1}{mask_lpips}{0.200}{}{1}
\resultdef{rayco/bird_D_bases-rayco-B-q1}{mask_psnr}{23.07}{}{1}
\resultdef{rayco/bird_D_bases-rayco-B-q1}{mask_ssim}{0.701}{}{1}
\resultdef{rayco/bird_D_bases-rayco-B-q1}{mid_lpips}{0.111}{}{1}
\resultdef{rayco/bird_D_bases-rayco-B-q1}{mid_mask_lpips}{0.226}{}{1}
\resultdef{rayco/bird_D_bases-rayco-B-q1}{mid_mask_psnr}{22.49}{}{1}
\resultdef{rayco/bird_D_bases-rayco-B-q1}{mid_mask_ssim}{0.710}{}{1}
\resultdef{rayco/bird_D_bases-rayco-B-q1}{mid_psnr}{27.99}{}{1}
\resultdef{rayco/bird_D_bases-rayco-B-q1}{mid_ssim}{0.870}{}{1}
\resultdef{rayco/bird_D_bases-rayco-B-q1}{n_dynamic}{65518}{}{1}
\resultdef{rayco/bird_D_bases-rayco-B-q1}{n_static}{106473}{}{1}
\resultdef{rayco/bird_D_bases-rayco-B-q1}{psnr}{29.13}{}{1}
\resultdef{rayco/bird_D_bases-rayco-B-q1}{ssim}{0.876}{}{1}
\resultdef{rayco/bird_D_bases-rayco-B-q1}{tides_auc_g2s}{0.558}{}{1}
\resultdef{rayco/bird_D_bases-rayco-B-q1}{tides_auc_s2g}{0.907}{}{1}
\resultdef{rayco/bird_D_bases-rayco-B-q1}{tides_f1}{0.620}{}{1}
\resultdef{rayco/bird_D_bases-rayco-B-q1}{tides_f1_off}{0.597}{}{1}
\resultdef{rayco/bird_D_bases-rayco-B-q1}{tides_f1_on}{0.643}{}{1}
\resultdef{rayco/bird_D_bases-rayco-B-q1}{tides_lnn}{0.346}{}{1}
\resultdef{rayco/bird_D_bases-rayco-B-q1}{tides_ratio}{0.45}{}{1}
\resultdef{rayco/bird_D_bases-rayco-B-q1}{train_minutes}{86}{}{1}
\resultdef{rayco/bird_D_bases-rayco-B-q10}{iter_ms_p50}{127}{}{1}
\resultdef{rayco/bird_D_bases-rayco-B-q10}{iter_ms_p95}{201}{}{1}
\resultdef{rayco/bird_D_bases-rayco-B-q10}{lpips}{0.093}{}{1}
\resultdef{rayco/bird_D_bases-rayco-B-q10}{mask_lpips}{0.198}{}{1}
\resultdef{rayco/bird_D_bases-rayco-B-q10}{mask_psnr}{23.14}{}{1}
\resultdef{rayco/bird_D_bases-rayco-B-q10}{mask_ssim}{0.704}{}{1}
\resultdef{rayco/bird_D_bases-rayco-B-q10}{mid_lpips}{0.109}{}{1}
\resultdef{rayco/bird_D_bases-rayco-B-q10}{mid_mask_lpips}{0.228}{}{1}
\resultdef{rayco/bird_D_bases-rayco-B-q10}{mid_mask_psnr}{22.55}{}{1}
\resultdef{rayco/bird_D_bases-rayco-B-q10}{mid_mask_ssim}{0.710}{}{1}
\resultdef{rayco/bird_D_bases-rayco-B-q10}{mid_psnr}{28.07}{}{1}
\resultdef{rayco/bird_D_bases-rayco-B-q10}{mid_ssim}{0.871}{}{1}
\resultdef{rayco/bird_D_bases-rayco-B-q10}{n_dynamic}{76438}{}{1}
\resultdef{rayco/bird_D_bases-rayco-B-q10}{n_static}{86097}{}{1}
\resultdef{rayco/bird_D_bases-rayco-B-q10}{psnr}{29.14}{}{1}
\resultdef{rayco/bird_D_bases-rayco-B-q10}{ssim}{0.877}{}{1}
\resultdef{rayco/bird_D_bases-rayco-B-q10}{tides_auc_g2s}{0.551}{}{1}
\resultdef{rayco/bird_D_bases-rayco-B-q10}{tides_auc_s2g}{0.913}{}{1}
\resultdef{rayco/bird_D_bases-rayco-B-q10}{tides_f1}{0.619}{}{1}
\resultdef{rayco/bird_D_bases-rayco-B-q10}{tides_f1_off}{0.597}{}{1}
\resultdef{rayco/bird_D_bases-rayco-B-q10}{tides_f1_on}{0.641}{}{1}
\resultdef{rayco/bird_D_bases-rayco-B-q10}{tides_lnn}{0.347}{}{1}
\resultdef{rayco/bird_D_bases-rayco-B-q10}{tides_ratio}{0.44}{}{1}
\resultdef{rayco/bird_D_bases-rayco-B-q10}{train_minutes}{62}{}{1}
\resultdef{rayco/bird_D_bases-rayco-ctrl}{iter_ms_p50}{118}{}{1}
\resultdef{rayco/bird_D_bases-rayco-ctrl}{iter_ms_p95}{165}{}{1}
\resultdef{rayco/bird_D_bases-rayco-ctrl}{lpips}{0.096}{}{1}
\resultdef{rayco/bird_D_bases-rayco-ctrl}{mask_lpips}{0.198}{}{1}
\resultdef{rayco/bird_D_bases-rayco-ctrl}{mask_psnr}{23.30}{}{1}
\resultdef{rayco/bird_D_bases-rayco-ctrl}{mask_ssim}{0.707}{}{1}
\resultdef{rayco/bird_D_bases-rayco-ctrl}{mid_lpips}{0.112}{}{1}
\resultdef{rayco/bird_D_bases-rayco-ctrl}{mid_mask_lpips}{0.225}{}{1}
\resultdef{rayco/bird_D_bases-rayco-ctrl}{mid_mask_psnr}{22.77}{}{1}
\resultdef{rayco/bird_D_bases-rayco-ctrl}{mid_mask_ssim}{0.718}{}{1}
\resultdef{rayco/bird_D_bases-rayco-ctrl}{mid_psnr}{28.09}{}{1}
\resultdef{rayco/bird_D_bases-rayco-ctrl}{mid_ssim}{0.871}{}{1}
\resultdef{rayco/bird_D_bases-rayco-ctrl}{n_dynamic}{66599}{}{1}
\resultdef{rayco/bird_D_bases-rayco-ctrl}{n_static}{97993}{}{1}
\resultdef{rayco/bird_D_bases-rayco-ctrl}{psnr}{29.09}{}{1}
\resultdef{rayco/bird_D_bases-rayco-ctrl}{ssim}{0.876}{}{1}
\resultdef{rayco/bird_D_bases-rayco-ctrl}{tides_auc_g2s}{0.552}{}{1}
\resultdef{rayco/bird_D_bases-rayco-ctrl}{tides_auc_s2g}{0.898}{}{1}
\resultdef{rayco/bird_D_bases-rayco-ctrl}{tides_f1}{0.613}{}{1}
\resultdef{rayco/bird_D_bases-rayco-ctrl}{tides_f1_off}{0.592}{}{1}
\resultdef{rayco/bird_D_bases-rayco-ctrl}{tides_f1_on}{0.634}{}{1}
\resultdef{rayco/bird_D_bases-rayco-ctrl}{tides_lnn}{0.353}{}{1}
\resultdef{rayco/bird_D_bases-rayco-ctrl}{tides_ratio}{0.44}{}{1}
\resultdef{rayco/bird_D_bases-rayco-ctrl}{train_minutes}{55}{}{1}
\resultdef{rayco/bird_D_bases-rayco-smoke-A+B}{iter_ms_p50}{354}{}{1}
\resultdef{rayco/bird_D_bases-rayco-smoke-A+B}{iter_ms_p95}{1427}{}{1}
\resultdef{rayco/bird_D_bases-rayco-smoke-A+B}{lpips}{0.140}{}{1}
\resultdef{rayco/bird_D_bases-rayco-smoke-A+B}{mask_lpips}{0.322}{}{1}
\resultdef{rayco/bird_D_bases-rayco-smoke-A+B}{mask_psnr}{21.26}{}{1}
\resultdef{rayco/bird_D_bases-rayco-smoke-A+B}{mask_ssim}{0.714}{}{1}
\resultdef{rayco/bird_D_bases-rayco-smoke-A+B}{mid_lpips}{0.151}{}{1}
\resultdef{rayco/bird_D_bases-rayco-smoke-A+B}{mid_mask_lpips}{0.343}{}{1}
\resultdef{rayco/bird_D_bases-rayco-smoke-A+B}{mid_mask_psnr}{20.35}{}{1}
\resultdef{rayco/bird_D_bases-rayco-smoke-A+B}{mid_mask_ssim}{0.712}{}{1}
\resultdef{rayco/bird_D_bases-rayco-smoke-A+B}{mid_psnr}{27.08}{}{1}
\resultdef{rayco/bird_D_bases-rayco-smoke-A+B}{mid_ssim}{0.872}{}{1}
\resultdef{rayco/bird_D_bases-rayco-smoke-A+B}{n_dynamic}{5158}{}{1}
\resultdef{rayco/bird_D_bases-rayco-smoke-A+B}{n_static}{17067}{}{1}
\resultdef{rayco/bird_D_bases-rayco-smoke-A+B}{psnr}{28.04}{}{1}
\resultdef{rayco/bird_D_bases-rayco-smoke-A+B}{ssim}{0.875}{}{1}
\resultdef{rayco/bird_D_bases-rayco-smoke-A+B}{train_minutes}{14}{}{1}
\resultdef{rayco/bird_D_bases-rayco-smoke-A-small}{iter_ms_p50}{98}{}{1}
\resultdef{rayco/bird_D_bases-rayco-smoke-A-small}{iter_ms_p95}{359}{}{1}
\resultdef{rayco/bird_D_bases-rayco-smoke-A-small}{lpips}{0.134}{}{1}
\resultdef{rayco/bird_D_bases-rayco-smoke-A-small}{mask_lpips}{0.312}{}{1}
\resultdef{rayco/bird_D_bases-rayco-smoke-A-small}{mask_psnr}{21.33}{}{1}
\resultdef{rayco/bird_D_bases-rayco-smoke-A-small}{mask_ssim}{0.715}{}{1}
\resultdef{rayco/bird_D_bases-rayco-smoke-A-small}{mid_lpips}{0.145}{}{1}
\resultdef{rayco/bird_D_bases-rayco-smoke-A-small}{mid_mask_lpips}{0.333}{}{1}
\resultdef{rayco/bird_D_bases-rayco-smoke-A-small}{mid_mask_psnr}{20.45}{}{1}
\resultdef{rayco/bird_D_bases-rayco-smoke-A-small}{mid_mask_ssim}{0.713}{}{1}
\resultdef{rayco/bird_D_bases-rayco-smoke-A-small}{mid_psnr}{27.29}{}{1}
\resultdef{rayco/bird_D_bases-rayco-smoke-A-small}{mid_ssim}{0.875}{}{1}
\resultdef{rayco/bird_D_bases-rayco-smoke-A-small}{n_dynamic}{5375}{}{1}
\resultdef{rayco/bird_D_bases-rayco-smoke-A-small}{n_static}{18413}{}{1}
\resultdef{rayco/bird_D_bases-rayco-smoke-A-small}{psnr}{28.25}{}{1}
\resultdef{rayco/bird_D_bases-rayco-smoke-A-small}{ssim}{0.878}{}{1}
\resultdef{rayco/bird_D_bases-rayco-smoke-A-small}{train_minutes}{6}{}{1}
\resultdef{rayco/bird_D_bases-rayco-smoke-B-q1}{iter_ms_p50}{387}{}{1}
\resultdef{rayco/bird_D_bases-rayco-smoke-B-q1}{iter_ms_p95}{1121}{}{1}
\resultdef{rayco/bird_D_bases-rayco-smoke-B-q1}{lpips}{0.139}{}{1}
\resultdef{rayco/bird_D_bases-rayco-smoke-B-q1}{mask_lpips}{0.315}{}{1}
\resultdef{rayco/bird_D_bases-rayco-smoke-B-q1}{mask_psnr}{21.40}{}{1}
\resultdef{rayco/bird_D_bases-rayco-smoke-B-q1}{mask_ssim}{0.717}{}{1}
\resultdef{rayco/bird_D_bases-rayco-smoke-B-q1}{mid_lpips}{0.148}{}{1}
\resultdef{rayco/bird_D_bases-rayco-smoke-B-q1}{mid_mask_lpips}{0.331}{}{1}
\resultdef{rayco/bird_D_bases-rayco-smoke-B-q1}{mid_mask_psnr}{20.53}{}{1}
\resultdef{rayco/bird_D_bases-rayco-smoke-B-q1}{mid_mask_ssim}{0.714}{}{1}
\resultdef{rayco/bird_D_bases-rayco-smoke-B-q1}{mid_psnr}{27.30}{}{1}
\resultdef{rayco/bird_D_bases-rayco-smoke-B-q1}{mid_ssim}{0.872}{}{1}
\resultdef{rayco/bird_D_bases-rayco-smoke-B-q1}{n_dynamic}{5225}{}{1}
\resultdef{rayco/bird_D_bases-rayco-smoke-B-q1}{n_static}{17731}{}{1}
\resultdef{rayco/bird_D_bases-rayco-smoke-B-q1}{psnr}{28.17}{}{1}
\resultdef{rayco/bird_D_bases-rayco-smoke-B-q1}{ssim}{0.875}{}{1}
\resultdef{rayco/bird_D_bases-rayco-smoke-B-q1}{train_minutes}{14}{}{1}
\resultdef{rayco/excavator_C_bases-rayco-A+B}{iter_ms_p50}{132}{}{1}
\resultdef{rayco/excavator_C_bases-rayco-A+B}{iter_ms_p95}{276}{}{1}
\resultdef{rayco/excavator_C_bases-rayco-A+B}{lpips}{0.088}{}{1}
\resultdef{rayco/excavator_C_bases-rayco-A+B}{mask_lpips}{0.125}{}{1}
\resultdef{rayco/excavator_C_bases-rayco-A+B}{mask_psnr}{26.70}{}{1}
\resultdef{rayco/excavator_C_bases-rayco-A+B}{mask_ssim}{0.801}{}{1}
\resultdef{rayco/excavator_C_bases-rayco-A+B}{mid_lpips}{0.102}{}{1}
\resultdef{rayco/excavator_C_bases-rayco-A+B}{mid_mask_lpips}{0.145}{}{1}
\resultdef{rayco/excavator_C_bases-rayco-A+B}{mid_mask_psnr}{25.61}{}{1}
\resultdef{rayco/excavator_C_bases-rayco-A+B}{mid_mask_ssim}{0.780}{}{1}
\resultdef{rayco/excavator_C_bases-rayco-A+B}{mid_psnr}{30.69}{}{1}
\resultdef{rayco/excavator_C_bases-rayco-A+B}{mid_ssim}{0.908}{}{1}
\resultdef{rayco/excavator_C_bases-rayco-A+B}{n_dynamic}{40720}{}{1}
\resultdef{rayco/excavator_C_bases-rayco-A+B}{n_static}{44707}{}{1}
\resultdef{rayco/excavator_C_bases-rayco-A+B}{psnr}{31.66}{}{1}
\resultdef{rayco/excavator_C_bases-rayco-A+B}{ssim}{0.916}{}{1}
\resultdef{rayco/excavator_C_bases-rayco-A+B}{tides_auc_g2s}{0.605}{}{1}
\resultdef{rayco/excavator_C_bases-rayco-A+B}{tides_auc_s2g}{0.897}{}{1}
\resultdef{rayco/excavator_C_bases-rayco-A+B}{tides_f1}{0.640}{}{1}
\resultdef{rayco/excavator_C_bases-rayco-A+B}{tides_f1_off}{0.637}{}{1}
\resultdef{rayco/excavator_C_bases-rayco-A+B}{tides_f1_on}{0.643}{}{1}
\resultdef{rayco/excavator_C_bases-rayco-A+B}{tides_lnn}{0.340}{}{1}
\resultdef{rayco/excavator_C_bases-rayco-A+B}{tides_ratio}{0.49}{}{1}
\resultdef{rayco/excavator_C_bases-rayco-A+B}{train_minutes}{71}{}{1}
\resultdef{rayco/excavator_C_bases-rayco-A-medium}{iter_ms_p50}{80}{}{1}
\resultdef{rayco/excavator_C_bases-rayco-A-medium}{iter_ms_p95}{137}{}{1}
\resultdef{rayco/excavator_C_bases-rayco-A-medium}{lpips}{0.097}{}{1}
\resultdef{rayco/excavator_C_bases-rayco-A-medium}{mask_lpips}{0.134}{}{1}
\resultdef{rayco/excavator_C_bases-rayco-A-medium}{mask_psnr}{26.52}{}{1}
\resultdef{rayco/excavator_C_bases-rayco-A-medium}{mask_ssim}{0.799}{}{1}
\resultdef{rayco/excavator_C_bases-rayco-A-medium}{mid_lpips}{0.109}{}{1}
\resultdef{rayco/excavator_C_bases-rayco-A-medium}{mid_mask_lpips}{0.151}{}{1}
\resultdef{rayco/excavator_C_bases-rayco-A-medium}{mid_mask_psnr}{25.54}{}{1}
\resultdef{rayco/excavator_C_bases-rayco-A-medium}{mid_mask_ssim}{0.780}{}{1}
\resultdef{rayco/excavator_C_bases-rayco-A-medium}{mid_psnr}{30.33}{}{1}
\resultdef{rayco/excavator_C_bases-rayco-A-medium}{mid_ssim}{0.906}{}{1}
\resultdef{rayco/excavator_C_bases-rayco-A-medium}{n_dynamic}{38807}{}{1}
\resultdef{rayco/excavator_C_bases-rayco-A-medium}{n_static}{57495}{}{1}
\resultdef{rayco/excavator_C_bases-rayco-A-medium}{psnr}{31.21}{}{1}
\resultdef{rayco/excavator_C_bases-rayco-A-medium}{ssim}{0.913}{}{1}
\resultdef{rayco/excavator_C_bases-rayco-A-medium}{tides_auc_g2s}{0.597}{}{1}
\resultdef{rayco/excavator_C_bases-rayco-A-medium}{tides_auc_s2g}{0.875}{}{1}
\resultdef{rayco/excavator_C_bases-rayco-A-medium}{tides_f1}{0.623}{}{1}
\resultdef{rayco/excavator_C_bases-rayco-A-medium}{tides_f1_off}{0.621}{}{1}
\resultdef{rayco/excavator_C_bases-rayco-A-medium}{tides_f1_on}{0.624}{}{1}
\resultdef{rayco/excavator_C_bases-rayco-A-medium}{tides_lnn}{0.356}{}{1}
\resultdef{rayco/excavator_C_bases-rayco-A-medium}{tides_ratio}{0.51}{}{1}
\resultdef{rayco/excavator_C_bases-rayco-A-medium}{train_minutes}{40}{}{1}
\resultdef{rayco/excavator_C_bases-rayco-A-small}{iter_ms_p50}{129}{}{1}
\resultdef{rayco/excavator_C_bases-rayco-A-small}{iter_ms_p95}{204}{}{1}
\resultdef{rayco/excavator_C_bases-rayco-A-small}{lpips}{0.093}{}{1}
\resultdef{rayco/excavator_C_bases-rayco-A-small}{mask_lpips}{0.130}{}{1}
\resultdef{rayco/excavator_C_bases-rayco-A-small}{mask_psnr}{26.59}{}{1}
\resultdef{rayco/excavator_C_bases-rayco-A-small}{mask_ssim}{0.801}{}{1}
\resultdef{rayco/excavator_C_bases-rayco-A-small}{mid_lpips}{0.106}{}{1}
\resultdef{rayco/excavator_C_bases-rayco-A-small}{mid_mask_lpips}{0.150}{}{1}
\resultdef{rayco/excavator_C_bases-rayco-A-small}{mid_mask_psnr}{25.46}{}{1}
\resultdef{rayco/excavator_C_bases-rayco-A-small}{mid_mask_ssim}{0.780}{}{1}
\resultdef{rayco/excavator_C_bases-rayco-A-small}{mid_psnr}{30.33}{}{1}
\resultdef{rayco/excavator_C_bases-rayco-A-small}{mid_ssim}{0.907}{}{1}
\resultdef{rayco/excavator_C_bases-rayco-A-small}{n_dynamic}{35027}{}{1}
\resultdef{rayco/excavator_C_bases-rayco-A-small}{n_static}{51676}{}{1}
\resultdef{rayco/excavator_C_bases-rayco-A-small}{psnr}{31.37}{}{1}
\resultdef{rayco/excavator_C_bases-rayco-A-small}{ssim}{0.914}{}{1}
\resultdef{rayco/excavator_C_bases-rayco-A-small}{tides_auc_g2s}{0.597}{}{1}
\resultdef{rayco/excavator_C_bases-rayco-A-small}{tides_auc_s2g}{0.882}{}{1}
\resultdef{rayco/excavator_C_bases-rayco-A-small}{tides_f1}{0.629}{}{1}
\resultdef{rayco/excavator_C_bases-rayco-A-small}{tides_f1_off}{0.627}{}{1}
\resultdef{rayco/excavator_C_bases-rayco-A-small}{tides_f1_on}{0.632}{}{1}
\resultdef{rayco/excavator_C_bases-rayco-A-small}{tides_lnn}{0.351}{}{1}
\resultdef{rayco/excavator_C_bases-rayco-A-small}{tides_ratio}{0.49}{}{1}
\resultdef{rayco/excavator_C_bases-rayco-A-small}{train_minutes}{70}{}{1}
\resultdef{rayco/excavator_C_bases-rayco-B-q1}{iter_ms_p50}{135}{}{1}
\resultdef{rayco/excavator_C_bases-rayco-B-q1}{iter_ms_p95}{204}{}{1}
\resultdef{rayco/excavator_C_bases-rayco-B-q1}{lpips}{0.089}{}{1}
\resultdef{rayco/excavator_C_bases-rayco-B-q1}{mask_lpips}{0.127}{}{1}
\resultdef{rayco/excavator_C_bases-rayco-B-q1}{mask_psnr}{26.38}{}{1}
\resultdef{rayco/excavator_C_bases-rayco-B-q1}{mask_ssim}{0.796}{}{1}
\resultdef{rayco/excavator_C_bases-rayco-B-q1}{mid_lpips}{0.101}{}{1}
\resultdef{rayco/excavator_C_bases-rayco-B-q1}{mid_mask_lpips}{0.147}{}{1}
\resultdef{rayco/excavator_C_bases-rayco-B-q1}{mid_mask_psnr}{25.35}{}{1}
\resultdef{rayco/excavator_C_bases-rayco-B-q1}{mid_mask_ssim}{0.773}{}{1}
\resultdef{rayco/excavator_C_bases-rayco-B-q1}{mid_psnr}{30.42}{}{1}
\resultdef{rayco/excavator_C_bases-rayco-B-q1}{mid_ssim}{0.906}{}{1}
\resultdef{rayco/excavator_C_bases-rayco-B-q1}{n_dynamic}{55184}{}{1}
\resultdef{rayco/excavator_C_bases-rayco-B-q1}{n_static}{44356}{}{1}
\resultdef{rayco/excavator_C_bases-rayco-B-q1}{psnr}{31.35}{}{1}
\resultdef{rayco/excavator_C_bases-rayco-B-q1}{ssim}{0.914}{}{1}
\resultdef{rayco/excavator_C_bases-rayco-B-q1}{tides_auc_g2s}{0.599}{}{1}
\resultdef{rayco/excavator_C_bases-rayco-B-q1}{tides_auc_s2g}{0.893}{}{1}
\resultdef{rayco/excavator_C_bases-rayco-B-q1}{tides_f1}{0.632}{}{1}
\resultdef{rayco/excavator_C_bases-rayco-B-q1}{tides_f1_off}{0.630}{}{1}
\resultdef{rayco/excavator_C_bases-rayco-B-q1}{tides_f1_on}{0.633}{}{1}
\resultdef{rayco/excavator_C_bases-rayco-B-q1}{tides_lnn}{0.345}{}{1}
\resultdef{rayco/excavator_C_bases-rayco-B-q1}{tides_ratio}{0.49}{}{1}
\resultdef{rayco/excavator_C_bases-rayco-B-q1}{train_minutes}{65}{}{1}
\resultdef{rayco/excavator_C_bases-rayco-B-q10}{iter_ms_p50}{134}{}{1}
\resultdef{rayco/excavator_C_bases-rayco-B-q10}{iter_ms_p95}{204}{}{1}
\resultdef{rayco/excavator_C_bases-rayco-B-q10}{lpips}{0.091}{}{1}
\resultdef{rayco/excavator_C_bases-rayco-B-q10}{mask_lpips}{0.131}{}{1}
\resultdef{rayco/excavator_C_bases-rayco-B-q10}{mask_psnr}{26.46}{}{1}
\resultdef{rayco/excavator_C_bases-rayco-B-q10}{mask_ssim}{0.795}{}{1}
\resultdef{rayco/excavator_C_bases-rayco-B-q10}{mid_lpips}{0.105}{}{1}
\resultdef{rayco/excavator_C_bases-rayco-B-q10}{mid_mask_lpips}{0.154}{}{1}
\resultdef{rayco/excavator_C_bases-rayco-B-q10}{mid_mask_psnr}{25.33}{}{1}
\resultdef{rayco/excavator_C_bases-rayco-B-q10}{mid_mask_ssim}{0.773}{}{1}
\resultdef{rayco/excavator_C_bases-rayco-B-q10}{mid_psnr}{30.35}{}{1}
\resultdef{rayco/excavator_C_bases-rayco-B-q10}{mid_ssim}{0.905}{}{1}
\resultdef{rayco/excavator_C_bases-rayco-B-q10}{n_dynamic}{41847}{}{1}
\resultdef{rayco/excavator_C_bases-rayco-B-q10}{n_static}{44261}{}{1}
\resultdef{rayco/excavator_C_bases-rayco-B-q10}{psnr}{31.37}{}{1}
\resultdef{rayco/excavator_C_bases-rayco-B-q10}{ssim}{0.913}{}{1}
\resultdef{rayco/excavator_C_bases-rayco-B-q10}{tides_auc_g2s}{0.598}{}{1}
\resultdef{rayco/excavator_C_bases-rayco-B-q10}{tides_auc_s2g}{0.888}{}{1}
\resultdef{rayco/excavator_C_bases-rayco-B-q10}{tides_f1}{0.630}{}{1}
\resultdef{rayco/excavator_C_bases-rayco-B-q10}{tides_f1_off}{0.628}{}{1}
\resultdef{rayco/excavator_C_bases-rayco-B-q10}{tides_f1_on}{0.633}{}{1}
\resultdef{rayco/excavator_C_bases-rayco-B-q10}{tides_lnn}{0.348}{}{1}
\resultdef{rayco/excavator_C_bases-rayco-B-q10}{tides_ratio}{0.50}{}{1}
\resultdef{rayco/excavator_C_bases-rayco-B-q10}{train_minutes}{64}{}{1}
\resultdef{rayco/excavator_C_bases-rayco-ctrl}{iter_ms_p50}{45}{}{1}
\resultdef{rayco/excavator_C_bases-rayco-ctrl}{iter_ms_p95}{67}{}{1}
\resultdef{rayco/excavator_C_bases-rayco-ctrl}{lpips}{0.091}{}{1}
\resultdef{rayco/excavator_C_bases-rayco-ctrl}{mask_lpips}{0.131}{}{1}
\resultdef{rayco/excavator_C_bases-rayco-ctrl}{mask_psnr}{26.52}{}{1}
\resultdef{rayco/excavator_C_bases-rayco-ctrl}{mask_ssim}{0.796}{}{1}
\resultdef{rayco/excavator_C_bases-rayco-ctrl}{mid_lpips}{0.105}{}{1}
\resultdef{rayco/excavator_C_bases-rayco-ctrl}{mid_mask_lpips}{0.155}{}{1}
\resultdef{rayco/excavator_C_bases-rayco-ctrl}{mid_mask_psnr}{25.22}{}{1}
\resultdef{rayco/excavator_C_bases-rayco-ctrl}{mid_mask_ssim}{0.771}{}{1}
\resultdef{rayco/excavator_C_bases-rayco-ctrl}{mid_psnr}{30.30}{}{1}
\resultdef{rayco/excavator_C_bases-rayco-ctrl}{mid_ssim}{0.905}{}{1}
\resultdef{rayco/excavator_C_bases-rayco-ctrl}{n_dynamic}{37284}{}{1}
\resultdef{rayco/excavator_C_bases-rayco-ctrl}{n_static}{43301}{}{1}
\resultdef{rayco/excavator_C_bases-rayco-ctrl}{psnr}{31.43}{}{1}
\resultdef{rayco/excavator_C_bases-rayco-ctrl}{ssim}{0.913}{}{1}
\resultdef{rayco/excavator_C_bases-rayco-ctrl}{tides_auc_g2s}{0.593}{}{1}
\resultdef{rayco/excavator_C_bases-rayco-ctrl}{tides_auc_s2g}{0.890}{}{1}
\resultdef{rayco/excavator_C_bases-rayco-ctrl}{tides_f1}{0.627}{}{1}
\resultdef{rayco/excavator_C_bases-rayco-ctrl}{tides_f1_off}{0.627}{}{1}
\resultdef{rayco/excavator_C_bases-rayco-ctrl}{tides_f1_on}{0.627}{}{1}
\resultdef{rayco/excavator_C_bases-rayco-ctrl}{tides_lnn}{0.350}{}{1}
\resultdef{rayco/excavator_C_bases-rayco-ctrl}{tides_ratio}{0.48}{}{1}
\resultdef{rayco/excavator_C_bases-rayco-ctrl}{train_minutes}{22}{}{1}
\resultdef{rayco/excavator_D_bases-rayco-A+B}{iter_ms_p50}{127}{}{1}
\resultdef{rayco/excavator_D_bases-rayco-A+B}{iter_ms_p95}{269}{}{1}
\resultdef{rayco/excavator_D_bases-rayco-A+B}{lpips}{0.114}{}{1}
\resultdef{rayco/excavator_D_bases-rayco-A+B}{mask_lpips}{0.167}{}{1}
\resultdef{rayco/excavator_D_bases-rayco-A+B}{mask_psnr}{23.82}{}{1}
\resultdef{rayco/excavator_D_bases-rayco-A+B}{mask_ssim}{0.752}{}{1}
\resultdef{rayco/excavator_D_bases-rayco-A+B}{mid_lpips}{0.141}{}{1}
\resultdef{rayco/excavator_D_bases-rayco-A+B}{mid_mask_lpips}{0.204}{}{1}
\resultdef{rayco/excavator_D_bases-rayco-A+B}{mid_mask_psnr}{22.36}{}{1}
\resultdef{rayco/excavator_D_bases-rayco-A+B}{mid_mask_ssim}{0.726}{}{1}
\resultdef{rayco/excavator_D_bases-rayco-A+B}{mid_psnr}{27.29}{}{1}
\resultdef{rayco/excavator_D_bases-rayco-A+B}{mid_ssim}{0.884}{}{1}
\resultdef{rayco/excavator_D_bases-rayco-A+B}{n_dynamic}{28422}{}{1}
\resultdef{rayco/excavator_D_bases-rayco-A+B}{n_static}{71089}{}{1}
\resultdef{rayco/excavator_D_bases-rayco-A+B}{psnr}{28.70}{}{1}
\resultdef{rayco/excavator_D_bases-rayco-A+B}{ssim}{0.896}{}{1}
\resultdef{rayco/excavator_D_bases-rayco-A+B}{tides_auc_g2s}{0.550}{}{1}
\resultdef{rayco/excavator_D_bases-rayco-A+B}{tides_auc_s2g}{0.875}{}{1}
\resultdef{rayco/excavator_D_bases-rayco-A+B}{tides_f1}{0.588}{}{1}
\resultdef{rayco/excavator_D_bases-rayco-A+B}{tides_f1_off}{0.585}{}{1}
\resultdef{rayco/excavator_D_bases-rayco-A+B}{tides_f1_on}{0.591}{}{1}
\resultdef{rayco/excavator_D_bases-rayco-A+B}{tides_lnn}{0.376}{}{1}
\resultdef{rayco/excavator_D_bases-rayco-A+B}{tides_ratio}{0.44}{}{1}
\resultdef{rayco/excavator_D_bases-rayco-A+B}{train_minutes}{66}{}{1}
\resultdef{rayco/excavator_D_bases-rayco-A-medium}{iter_ms_p50}{76}{}{1}
\resultdef{rayco/excavator_D_bases-rayco-A-medium}{iter_ms_p95}{130}{}{1}
\resultdef{rayco/excavator_D_bases-rayco-A-medium}{lpips}{0.118}{}{1}
\resultdef{rayco/excavator_D_bases-rayco-A-medium}{mask_lpips}{0.170}{}{1}
\resultdef{rayco/excavator_D_bases-rayco-A-medium}{mask_psnr}{23.96}{}{1}
\resultdef{rayco/excavator_D_bases-rayco-A-medium}{mask_ssim}{0.757}{}{1}
\resultdef{rayco/excavator_D_bases-rayco-A-medium}{mid_lpips}{0.142}{}{1}
\resultdef{rayco/excavator_D_bases-rayco-A-medium}{mid_mask_lpips}{0.203}{}{1}
\resultdef{rayco/excavator_D_bases-rayco-A-medium}{mid_mask_psnr}{22.67}{}{1}
\resultdef{rayco/excavator_D_bases-rayco-A-medium}{mid_mask_ssim}{0.732}{}{1}
\resultdef{rayco/excavator_D_bases-rayco-A-medium}{mid_psnr}{27.40}{}{1}
\resultdef{rayco/excavator_D_bases-rayco-A-medium}{mid_ssim}{0.886}{}{1}
\resultdef{rayco/excavator_D_bases-rayco-A-medium}{n_dynamic}{24713}{}{1}
\resultdef{rayco/excavator_D_bases-rayco-A-medium}{n_static}{80022}{}{1}
\resultdef{rayco/excavator_D_bases-rayco-A-medium}{psnr}{28.73}{}{1}
\resultdef{rayco/excavator_D_bases-rayco-A-medium}{ssim}{0.897}{}{1}
\resultdef{rayco/excavator_D_bases-rayco-A-medium}{tides_auc_g2s}{0.560}{}{1}
\resultdef{rayco/excavator_D_bases-rayco-A-medium}{tides_auc_s2g}{0.861}{}{1}
\resultdef{rayco/excavator_D_bases-rayco-A-medium}{tides_f1}{0.587}{}{1}
\resultdef{rayco/excavator_D_bases-rayco-A-medium}{tides_f1_off}{0.584}{}{1}
\resultdef{rayco/excavator_D_bases-rayco-A-medium}{tides_f1_on}{0.589}{}{1}
\resultdef{rayco/excavator_D_bases-rayco-A-medium}{tides_lnn}{0.378}{}{1}
\resultdef{rayco/excavator_D_bases-rayco-A-medium}{tides_ratio}{0.46}{}{1}
\resultdef{rayco/excavator_D_bases-rayco-A-medium}{train_minutes}{37}{}{1}
\resultdef{rayco/excavator_D_bases-rayco-A-small}{iter_ms_p50}{77}{}{1}
\resultdef{rayco/excavator_D_bases-rayco-A-small}{iter_ms_p95}{131}{}{1}
\resultdef{rayco/excavator_D_bases-rayco-A-small}{lpips}{0.116}{}{1}
\resultdef{rayco/excavator_D_bases-rayco-A-small}{mask_lpips}{0.169}{}{1}
\resultdef{rayco/excavator_D_bases-rayco-A-small}{mask_psnr}{24.04}{}{1}
\resultdef{rayco/excavator_D_bases-rayco-A-small}{mask_ssim}{0.758}{}{1}
\resultdef{rayco/excavator_D_bases-rayco-A-small}{mid_lpips}{0.137}{}{1}
\resultdef{rayco/excavator_D_bases-rayco-A-small}{mid_mask_lpips}{0.204}{}{1}
\resultdef{rayco/excavator_D_bases-rayco-A-small}{mid_mask_psnr}{22.67}{}{1}
\resultdef{rayco/excavator_D_bases-rayco-A-small}{mid_mask_ssim}{0.734}{}{1}
\resultdef{rayco/excavator_D_bases-rayco-A-small}{mid_psnr}{27.62}{}{1}
\resultdef{rayco/excavator_D_bases-rayco-A-small}{mid_ssim}{0.887}{}{1}
\resultdef{rayco/excavator_D_bases-rayco-A-small}{n_dynamic}{21519}{}{1}
\resultdef{rayco/excavator_D_bases-rayco-A-small}{n_static}{71827}{}{1}
\resultdef{rayco/excavator_D_bases-rayco-A-small}{psnr}{28.88}{}{1}
\resultdef{rayco/excavator_D_bases-rayco-A-small}{ssim}{0.897}{}{1}
\resultdef{rayco/excavator_D_bases-rayco-A-small}{tides_auc_g2s}{0.554}{}{1}
\resultdef{rayco/excavator_D_bases-rayco-A-small}{tides_auc_s2g}{0.859}{}{1}
\resultdef{rayco/excavator_D_bases-rayco-A-small}{tides_f1}{0.583}{}{1}
\resultdef{rayco/excavator_D_bases-rayco-A-small}{tides_f1_off}{0.581}{}{1}
\resultdef{rayco/excavator_D_bases-rayco-A-small}{tides_f1_on}{0.585}{}{1}
\resultdef{rayco/excavator_D_bases-rayco-A-small}{tides_lnn}{0.382}{}{1}
\resultdef{rayco/excavator_D_bases-rayco-A-small}{tides_ratio}{0.45}{}{1}
\resultdef{rayco/excavator_D_bases-rayco-A-small}{train_minutes}{40}{}{1}
\resultdef{rayco/excavator_D_bases-rayco-B-q1}{iter_ms_p50}{127}{}{1}
\resultdef{rayco/excavator_D_bases-rayco-B-q1}{iter_ms_p95}{197}{}{1}
\resultdef{rayco/excavator_D_bases-rayco-B-q1}{lpips}{0.123}{}{1}
\resultdef{rayco/excavator_D_bases-rayco-B-q1}{mask_lpips}{0.174}{}{1}
\resultdef{rayco/excavator_D_bases-rayco-B-q1}{mask_psnr}{23.83}{}{1}
\resultdef{rayco/excavator_D_bases-rayco-B-q1}{mask_ssim}{0.753}{}{1}
\resultdef{rayco/excavator_D_bases-rayco-B-q1}{mid_lpips}{0.156}{}{1}
\resultdef{rayco/excavator_D_bases-rayco-B-q1}{mid_mask_lpips}{0.211}{}{1}
\resultdef{rayco/excavator_D_bases-rayco-B-q1}{mid_mask_psnr}{22.64}{}{1}
\resultdef{rayco/excavator_D_bases-rayco-B-q1}{mid_mask_ssim}{0.731}{}{1}
\resultdef{rayco/excavator_D_bases-rayco-B-q1}{mid_psnr}{27.14}{}{1}
\resultdef{rayco/excavator_D_bases-rayco-B-q1}{mid_ssim}{0.883}{}{1}
\resultdef{rayco/excavator_D_bases-rayco-B-q1}{n_dynamic}{26814}{}{1}
\resultdef{rayco/excavator_D_bases-rayco-B-q1}{n_static}{76738}{}{1}
\resultdef{rayco/excavator_D_bases-rayco-B-q1}{psnr}{28.55}{}{1}
\resultdef{rayco/excavator_D_bases-rayco-B-q1}{ssim}{0.896}{}{1}
\resultdef{rayco/excavator_D_bases-rayco-B-q1}{tides_auc_g2s}{0.552}{}{1}
\resultdef{rayco/excavator_D_bases-rayco-B-q1}{tides_auc_s2g}{0.866}{}{1}
\resultdef{rayco/excavator_D_bases-rayco-B-q1}{tides_f1}{0.584}{}{1}
\resultdef{rayco/excavator_D_bases-rayco-B-q1}{tides_f1_off}{0.580}{}{1}
\resultdef{rayco/excavator_D_bases-rayco-B-q1}{tides_f1_on}{0.589}{}{1}
\resultdef{rayco/excavator_D_bases-rayco-B-q1}{tides_lnn}{0.380}{}{1}
\resultdef{rayco/excavator_D_bases-rayco-B-q1}{tides_ratio}{0.45}{}{1}
\resultdef{rayco/excavator_D_bases-rayco-B-q1}{train_minutes}{61}{}{1}
\resultdef{rayco/excavator_D_bases-rayco-B-q10}{iter_ms_p50}{77}{}{1}
\resultdef{rayco/excavator_D_bases-rayco-B-q10}{iter_ms_p95}{124}{}{1}
\resultdef{rayco/excavator_D_bases-rayco-B-q10}{lpips}{0.121}{}{1}
\resultdef{rayco/excavator_D_bases-rayco-B-q10}{mask_lpips}{0.173}{}{1}
\resultdef{rayco/excavator_D_bases-rayco-B-q10}{mask_psnr}{23.86}{}{1}
\resultdef{rayco/excavator_D_bases-rayco-B-q10}{mask_ssim}{0.750}{}{1}
\resultdef{rayco/excavator_D_bases-rayco-B-q10}{mid_lpips}{0.150}{}{1}
\resultdef{rayco/excavator_D_bases-rayco-B-q10}{mid_mask_lpips}{0.205}{}{1}
\resultdef{rayco/excavator_D_bases-rayco-B-q10}{mid_mask_psnr}{22.48}{}{1}
\resultdef{rayco/excavator_D_bases-rayco-B-q10}{mid_mask_ssim}{0.726}{}{1}
\resultdef{rayco/excavator_D_bases-rayco-B-q10}{mid_psnr}{27.09}{}{1}
\resultdef{rayco/excavator_D_bases-rayco-B-q10}{mid_ssim}{0.882}{}{1}
\resultdef{rayco/excavator_D_bases-rayco-B-q10}{n_dynamic}{23342}{}{1}
\resultdef{rayco/excavator_D_bases-rayco-B-q10}{n_static}{88466}{}{1}
\resultdef{rayco/excavator_D_bases-rayco-B-q10}{psnr}{28.58}{}{1}
\resultdef{rayco/excavator_D_bases-rayco-B-q10}{ssim}{0.895}{}{1}
\resultdef{rayco/excavator_D_bases-rayco-B-q10}{tides_auc_g2s}{0.559}{}{1}
\resultdef{rayco/excavator_D_bases-rayco-B-q10}{tides_auc_s2g}{0.856}{}{1}
\resultdef{rayco/excavator_D_bases-rayco-B-q10}{tides_f1}{0.591}{}{1}
\resultdef{rayco/excavator_D_bases-rayco-B-q10}{tides_f1_off}{0.588}{}{1}
\resultdef{rayco/excavator_D_bases-rayco-B-q10}{tides_f1_on}{0.595}{}{1}
\resultdef{rayco/excavator_D_bases-rayco-B-q10}{tides_lnn}{0.381}{}{1}
\resultdef{rayco/excavator_D_bases-rayco-B-q10}{tides_ratio}{0.46}{}{1}
\resultdef{rayco/excavator_D_bases-rayco-B-q10}{train_minutes}{38}{}{1}
\resultdef{rayco/excavator_D_bases-rayco-ctrl}{iter_ms_p50}{124}{}{1}
\resultdef{rayco/excavator_D_bases-rayco-ctrl}{iter_ms_p95}{169}{}{1}
\resultdef{rayco/excavator_D_bases-rayco-ctrl}{lpips}{0.118}{}{1}
\resultdef{rayco/excavator_D_bases-rayco-ctrl}{mask_lpips}{0.169}{}{1}
\resultdef{rayco/excavator_D_bases-rayco-ctrl}{mask_psnr}{23.96}{}{1}
\resultdef{rayco/excavator_D_bases-rayco-ctrl}{mask_ssim}{0.755}{}{1}
\resultdef{rayco/excavator_D_bases-rayco-ctrl}{mid_lpips}{0.146}{}{1}
\resultdef{rayco/excavator_D_bases-rayco-ctrl}{mid_mask_lpips}{0.201}{}{1}
\resultdef{rayco/excavator_D_bases-rayco-ctrl}{mid_mask_psnr}{22.78}{}{1}
\resultdef{rayco/excavator_D_bases-rayco-ctrl}{mid_mask_ssim}{0.732}{}{1}
\resultdef{rayco/excavator_D_bases-rayco-ctrl}{mid_psnr}{27.39}{}{1}
\resultdef{rayco/excavator_D_bases-rayco-ctrl}{mid_ssim}{0.885}{}{1}
\resultdef{rayco/excavator_D_bases-rayco-ctrl}{n_dynamic}{23565}{}{1}
\resultdef{rayco/excavator_D_bases-rayco-ctrl}{n_static}{71095}{}{1}
\resultdef{rayco/excavator_D_bases-rayco-ctrl}{psnr}{28.76}{}{1}
\resultdef{rayco/excavator_D_bases-rayco-ctrl}{ssim}{0.897}{}{1}
\resultdef{rayco/excavator_D_bases-rayco-ctrl}{tides_auc_g2s}{0.558}{}{1}
\resultdef{rayco/excavator_D_bases-rayco-ctrl}{tides_auc_s2g}{0.858}{}{1}
\resultdef{rayco/excavator_D_bases-rayco-ctrl}{tides_f1}{0.586}{}{1}
\resultdef{rayco/excavator_D_bases-rayco-ctrl}{tides_f1_off}{0.583}{}{1}
\resultdef{rayco/excavator_D_bases-rayco-ctrl}{tides_f1_on}{0.590}{}{1}
\resultdef{rayco/excavator_D_bases-rayco-ctrl}{tides_lnn}{0.382}{}{1}
\resultdef{rayco/excavator_D_bases-rayco-ctrl}{tides_ratio}{0.45}{}{1}
\resultdef{rayco/excavator_D_bases-rayco-ctrl}{train_minutes}{57}{}{1}
\resultdef{rayco/jeep_posefix_C_bases-rayco-A-medium}{iter_ms_p50}{70}{}{1}
\resultdef{rayco/jeep_posefix_C_bases-rayco-A-medium}{iter_ms_p95}{127}{}{1}
\resultdef{rayco/jeep_posefix_C_bases-rayco-A-medium}{lpips}{0.057}{}{1}
\resultdef{rayco/jeep_posefix_C_bases-rayco-A-medium}{mask_lpips}{0.131}{}{1}
\resultdef{rayco/jeep_posefix_C_bases-rayco-A-medium}{mask_psnr}{25.55}{}{1}
\resultdef{rayco/jeep_posefix_C_bases-rayco-A-medium}{mask_ssim}{0.735}{}{1}
\resultdef{rayco/jeep_posefix_C_bases-rayco-A-medium}{mid_lpips}{0.061}{}{1}
\resultdef{rayco/jeep_posefix_C_bases-rayco-A-medium}{mid_mask_lpips}{0.139}{}{1}
\resultdef{rayco/jeep_posefix_C_bases-rayco-A-medium}{mid_mask_psnr}{25.00}{}{1}
\resultdef{rayco/jeep_posefix_C_bases-rayco-A-medium}{mid_mask_ssim}{0.716}{}{1}
\resultdef{rayco/jeep_posefix_C_bases-rayco-A-medium}{mid_psnr}{30.06}{}{1}
\resultdef{rayco/jeep_posefix_C_bases-rayco-A-medium}{mid_ssim}{0.876}{}{1}
\resultdef{rayco/jeep_posefix_C_bases-rayco-A-medium}{n_dynamic}{22238}{}{1}
\resultdef{rayco/jeep_posefix_C_bases-rayco-A-medium}{n_static}{81958}{}{1}
\resultdef{rayco/jeep_posefix_C_bases-rayco-A-medium}{psnr}{30.66}{}{1}
\resultdef{rayco/jeep_posefix_C_bases-rayco-A-medium}{ssim}{0.882}{}{1}
\resultdef{rayco/jeep_posefix_C_bases-rayco-A-medium}{tides_auc_g2s}{0.643}{}{1}
\resultdef{rayco/jeep_posefix_C_bases-rayco-A-medium}{tides_auc_s2g}{0.920}{}{1}
\resultdef{rayco/jeep_posefix_C_bases-rayco-A-medium}{tides_f1}{0.668}{}{1}
\resultdef{rayco/jeep_posefix_C_bases-rayco-A-medium}{tides_f1_off}{0.654}{}{1}
\resultdef{rayco/jeep_posefix_C_bases-rayco-A-medium}{tides_f1_on}{0.682}{}{1}
\resultdef{rayco/jeep_posefix_C_bases-rayco-A-medium}{tides_lnn}{0.301}{}{1}
\resultdef{rayco/jeep_posefix_C_bases-rayco-A-medium}{tides_ratio}{0.56}{}{1}
\resultdef{rayco/jeep_posefix_C_bases-rayco-A-medium}{train_minutes}{36}{}{1}
\resultdef{rayco/jeep_posefix_C_bases-rayco-A-small}{iter_ms_p50}{71}{}{1}
\resultdef{rayco/jeep_posefix_C_bases-rayco-A-small}{iter_ms_p95}{129}{}{1}
\resultdef{rayco/jeep_posefix_C_bases-rayco-A-small}{lpips}{0.056}{}{1}
\resultdef{rayco/jeep_posefix_C_bases-rayco-A-small}{mask_lpips}{0.128}{}{1}
\resultdef{rayco/jeep_posefix_C_bases-rayco-A-small}{mask_psnr}{25.52}{}{1}
\resultdef{rayco/jeep_posefix_C_bases-rayco-A-small}{mask_ssim}{0.733}{}{1}
\resultdef{rayco/jeep_posefix_C_bases-rayco-A-small}{mid_lpips}{0.060}{}{1}
\resultdef{rayco/jeep_posefix_C_bases-rayco-A-small}{mid_mask_lpips}{0.139}{}{1}
\resultdef{rayco/jeep_posefix_C_bases-rayco-A-small}{mid_mask_psnr}{24.92}{}{1}
\resultdef{rayco/jeep_posefix_C_bases-rayco-A-small}{mid_mask_ssim}{0.713}{}{1}
\resultdef{rayco/jeep_posefix_C_bases-rayco-A-small}{mid_psnr}{30.08}{}{1}
\resultdef{rayco/jeep_posefix_C_bases-rayco-A-small}{mid_ssim}{0.876}{}{1}
\resultdef{rayco/jeep_posefix_C_bases-rayco-A-small}{n_dynamic}{23967}{}{1}
\resultdef{rayco/jeep_posefix_C_bases-rayco-A-small}{n_static}{73165}{}{1}
\resultdef{rayco/jeep_posefix_C_bases-rayco-A-small}{psnr}{30.68}{}{1}
\resultdef{rayco/jeep_posefix_C_bases-rayco-A-small}{ssim}{0.882}{}{1}
\resultdef{rayco/jeep_posefix_C_bases-rayco-A-small}{tides_auc_g2s}{0.643}{}{1}
\resultdef{rayco/jeep_posefix_C_bases-rayco-A-small}{tides_auc_s2g}{0.930}{}{1}
\resultdef{rayco/jeep_posefix_C_bases-rayco-A-small}{tides_f1}{0.679}{}{1}
\resultdef{rayco/jeep_posefix_C_bases-rayco-A-small}{tides_f1_off}{0.665}{}{1}
\resultdef{rayco/jeep_posefix_C_bases-rayco-A-small}{tides_f1_on}{0.692}{}{1}
\resultdef{rayco/jeep_posefix_C_bases-rayco-A-small}{tides_lnn}{0.296}{}{1}
\resultdef{rayco/jeep_posefix_C_bases-rayco-A-small}{tides_ratio}{0.53}{}{1}
\resultdef{rayco/jeep_posefix_C_bases-rayco-A-small}{train_minutes}{40}{}{1}
\resultdef{rayco/jeep_posefix_C_bases-rayco-ctrl}{iter_ms_p50}{111}{}{1}
\resultdef{rayco/jeep_posefix_C_bases-rayco-ctrl}{iter_ms_p95}{155}{}{1}
\resultdef{rayco/jeep_posefix_C_bases-rayco-ctrl}{lpips}{0.057}{}{1}
\resultdef{rayco/jeep_posefix_C_bases-rayco-ctrl}{mask_lpips}{0.136}{}{1}
\resultdef{rayco/jeep_posefix_C_bases-rayco-ctrl}{mask_psnr}{25.35}{}{1}
\resultdef{rayco/jeep_posefix_C_bases-rayco-ctrl}{mask_ssim}{0.731}{}{1}
\resultdef{rayco/jeep_posefix_C_bases-rayco-ctrl}{mid_lpips}{0.061}{}{1}
\resultdef{rayco/jeep_posefix_C_bases-rayco-ctrl}{mid_mask_lpips}{0.146}{}{1}
\resultdef{rayco/jeep_posefix_C_bases-rayco-ctrl}{mid_mask_psnr}{24.82}{}{1}
\resultdef{rayco/jeep_posefix_C_bases-rayco-ctrl}{mid_mask_ssim}{0.712}{}{1}
\resultdef{rayco/jeep_posefix_C_bases-rayco-ctrl}{mid_psnr}{30.10}{}{1}
\resultdef{rayco/jeep_posefix_C_bases-rayco-ctrl}{mid_ssim}{0.876}{}{1}
\resultdef{rayco/jeep_posefix_C_bases-rayco-ctrl}{n_dynamic}{27019}{}{1}
\resultdef{rayco/jeep_posefix_C_bases-rayco-ctrl}{n_static}{75942}{}{1}
\resultdef{rayco/jeep_posefix_C_bases-rayco-ctrl}{psnr}{30.67}{}{1}
\resultdef{rayco/jeep_posefix_C_bases-rayco-ctrl}{ssim}{0.882}{}{1}
\resultdef{rayco/jeep_posefix_C_bases-rayco-ctrl}{tides_auc_g2s}{0.640}{}{1}
\resultdef{rayco/jeep_posefix_C_bases-rayco-ctrl}{tides_auc_s2g}{0.918}{}{1}
\resultdef{rayco/jeep_posefix_C_bases-rayco-ctrl}{tides_f1}{0.668}{}{1}
\resultdef{rayco/jeep_posefix_C_bases-rayco-ctrl}{tides_f1_off}{0.654}{}{1}
\resultdef{rayco/jeep_posefix_C_bases-rayco-ctrl}{tides_f1_on}{0.681}{}{1}
\resultdef{rayco/jeep_posefix_C_bases-rayco-ctrl}{tides_lnn}{0.305}{}{1}
\resultdef{rayco/jeep_posefix_C_bases-rayco-ctrl}{tides_ratio}{0.54}{}{1}
\resultdef{rayco/jeep_posefix_C_bases-rayco-ctrl}{train_minutes}{52}{}{1}
\resultdef{rayco4/bird_D_r4_ABv2}{iter_ms_p50}{178}{}{1}
\resultdef{rayco4/bird_D_r4_ABv2}{iter_ms_p95}{306}{}{1}
\resultdef{rayco4/bird_D_r4_ABv2}{lpips}{0.095}{}{1}
\resultdef{rayco4/bird_D_r4_ABv2}{mask_lpips}{0.203}{}{1}
\resultdef{rayco4/bird_D_r4_ABv2}{mask_psnr}{23.04}{}{1}
\resultdef{rayco4/bird_D_r4_ABv2}{mask_ssim}{0.702}{}{1}
\resultdef{rayco4/bird_D_r4_ABv2}{mid_lpips}{0.112}{}{1}
\resultdef{rayco4/bird_D_r4_ABv2}{mid_mask_lpips}{0.230}{}{1}
\resultdef{rayco4/bird_D_r4_ABv2}{mid_mask_psnr}{22.59}{}{1}
\resultdef{rayco4/bird_D_r4_ABv2}{mid_mask_ssim}{0.714}{}{1}
\resultdef{rayco4/bird_D_r4_ABv2}{mid_psnr}{28.24}{}{1}
\resultdef{rayco4/bird_D_r4_ABv2}{mid_ssim}{0.871}{}{1}
\resultdef{rayco4/bird_D_r4_ABv2}{n_dynamic}{53285}{}{1}
\resultdef{rayco4/bird_D_r4_ABv2}{n_static}{115992}{}{1}
\resultdef{rayco4/bird_D_r4_ABv2}{psnr}{29.19}{}{1}
\resultdef{rayco4/bird_D_r4_ABv2}{ssim}{0.876}{}{1}
\resultdef{rayco4/bird_D_r4_ABv2}{train_minutes}{88}{}{1}
\resultdef{rayco4/bird_D_r4_Aattr}{iter_ms_p50}{118}{}{1}
\resultdef{rayco4/bird_D_r4_Aattr}{iter_ms_p95}{182}{}{1}
\resultdef{rayco4/bird_D_r4_Aattr}{lpips}{0.097}{}{1}
\resultdef{rayco4/bird_D_r4_Aattr}{mask_lpips}{0.203}{}{1}
\resultdef{rayco4/bird_D_r4_Aattr}{mask_psnr}{23.05}{}{1}
\resultdef{rayco4/bird_D_r4_Aattr}{mask_ssim}{0.704}{}{1}
\resultdef{rayco4/bird_D_r4_Aattr}{mid_lpips}{0.111}{}{1}
\resultdef{rayco4/bird_D_r4_Aattr}{mid_mask_lpips}{0.229}{}{1}
\resultdef{rayco4/bird_D_r4_Aattr}{mid_mask_psnr}{22.61}{}{1}
\resultdef{rayco4/bird_D_r4_Aattr}{mid_mask_ssim}{0.713}{}{1}
\resultdef{rayco4/bird_D_r4_Aattr}{mid_psnr}{28.13}{}{1}
\resultdef{rayco4/bird_D_r4_Aattr}{mid_ssim}{0.871}{}{1}
\resultdef{rayco4/bird_D_r4_Aattr}{n_dynamic}{70762}{}{1}
\resultdef{rayco4/bird_D_r4_Aattr}{n_static}{104499}{}{1}
\resultdef{rayco4/bird_D_r4_Aattr}{psnr}{29.05}{}{1}
\resultdef{rayco4/bird_D_r4_Aattr}{ssim}{0.876}{}{1}
\resultdef{rayco4/bird_D_r4_Aattr}{train_minutes}{65}{}{1}
\resultdef{rayco4/bird_D_r4_Blearnqv2}{iter_ms_p50}{127}{}{1}
\resultdef{rayco4/bird_D_r4_Blearnqv2}{iter_ms_p95}{200}{}{1}
\resultdef{rayco4/bird_D_r4_Blearnqv2}{lpips}{0.096}{}{1}
\resultdef{rayco4/bird_D_r4_Blearnqv2}{mask_lpips}{0.203}{}{1}
\resultdef{rayco4/bird_D_r4_Blearnqv2}{mask_psnr}{22.89}{}{1}
\resultdef{rayco4/bird_D_r4_Blearnqv2}{mask_ssim}{0.701}{}{1}
\resultdef{rayco4/bird_D_r4_Blearnqv2}{mid_lpips}{0.112}{}{1}
\resultdef{rayco4/bird_D_r4_Blearnqv2}{mid_mask_lpips}{0.235}{}{1}
\resultdef{rayco4/bird_D_r4_Blearnqv2}{mid_mask_psnr}{22.37}{}{1}
\resultdef{rayco4/bird_D_r4_Blearnqv2}{mid_mask_ssim}{0.711}{}{1}
\resultdef{rayco4/bird_D_r4_Blearnqv2}{mid_psnr}{28.07}{}{1}
\resultdef{rayco4/bird_D_r4_Blearnqv2}{mid_ssim}{0.871}{}{1}
\resultdef{rayco4/bird_D_r4_Blearnqv2}{n_dynamic}{70217}{}{1}
\resultdef{rayco4/bird_D_r4_Blearnqv2}{n_static}{97997}{}{1}
\resultdef{rayco4/bird_D_r4_Blearnqv2}{psnr}{29.09}{}{1}
\resultdef{rayco4/bird_D_r4_Blearnqv2}{ssim}{0.876}{}{1}
\resultdef{rayco4/bird_D_r4_Blearnqv2}{train_minutes}{63}{}{1}
\resultdef{rayco4/excavator_C_r4_ABv2}{iter_ms_p50}{197}{}{1}
\resultdef{rayco4/excavator_C_r4_ABv2}{iter_ms_p95}{333}{}{1}
\resultdef{rayco4/excavator_C_r4_ABv2}{lpips}{0.091}{}{1}
\resultdef{rayco4/excavator_C_r4_ABv2}{mask_lpips}{0.131}{}{1}
\resultdef{rayco4/excavator_C_r4_ABv2}{mask_psnr}{26.57}{}{1}
\resultdef{rayco4/excavator_C_r4_ABv2}{mask_ssim}{0.797}{}{1}
\resultdef{rayco4/excavator_C_r4_ABv2}{mid_lpips}{0.104}{}{1}
\resultdef{rayco4/excavator_C_r4_ABv2}{mid_mask_lpips}{0.150}{}{1}
\resultdef{rayco4/excavator_C_r4_ABv2}{mid_mask_psnr}{25.40}{}{1}
\resultdef{rayco4/excavator_C_r4_ABv2}{mid_mask_ssim}{0.776}{}{1}
\resultdef{rayco4/excavator_C_r4_ABv2}{mid_psnr}{30.46}{}{1}
\resultdef{rayco4/excavator_C_r4_ABv2}{mid_ssim}{0.906}{}{1}
\resultdef{rayco4/excavator_C_r4_ABv2}{n_dynamic}{38729}{}{1}
\resultdef{rayco4/excavator_C_r4_ABv2}{n_static}{47472}{}{1}
\resultdef{rayco4/excavator_C_r4_ABv2}{psnr}{31.47}{}{1}
\resultdef{rayco4/excavator_C_r4_ABv2}{ssim}{0.913}{}{1}
\resultdef{rayco4/excavator_C_r4_ABv2}{train_minutes}{96}{}{1}
\resultdef{rayco4/excavator_C_r4_Aattr}{iter_ms_p50}{132}{}{1}
\resultdef{rayco4/excavator_C_r4_Aattr}{iter_ms_p95}{191}{}{1}
\resultdef{rayco4/excavator_C_r4_Aattr}{lpips}{0.093}{}{1}
\resultdef{rayco4/excavator_C_r4_Aattr}{mask_lpips}{0.133}{}{1}
\resultdef{rayco4/excavator_C_r4_Aattr}{mask_psnr}{26.49}{}{1}
\resultdef{rayco4/excavator_C_r4_Aattr}{mask_ssim}{0.796}{}{1}
\resultdef{rayco4/excavator_C_r4_Aattr}{mid_lpips}{0.105}{}{1}
\resultdef{rayco4/excavator_C_r4_Aattr}{mid_mask_lpips}{0.155}{}{1}
\resultdef{rayco4/excavator_C_r4_Aattr}{mid_mask_psnr}{25.31}{}{1}
\resultdef{rayco4/excavator_C_r4_Aattr}{mid_mask_ssim}{0.775}{}{1}
\resultdef{rayco4/excavator_C_r4_Aattr}{mid_psnr}{30.37}{}{1}
\resultdef{rayco4/excavator_C_r4_Aattr}{mid_ssim}{0.906}{}{1}
\resultdef{rayco4/excavator_C_r4_Aattr}{n_dynamic}{37186}{}{1}
\resultdef{rayco4/excavator_C_r4_Aattr}{n_static}{46875}{}{1}
\resultdef{rayco4/excavator_C_r4_Aattr}{psnr}{31.38}{}{1}
\resultdef{rayco4/excavator_C_r4_Aattr}{ssim}{0.913}{}{1}
\resultdef{rayco4/excavator_C_r4_Aattr}{train_minutes}{69}{}{1}
\resultdef{rayco4/excavator_C_r4_Blearnqv2}{iter_ms_p50}{196}{}{1}
\resultdef{rayco4/excavator_C_r4_Blearnqv2}{iter_ms_p95}{282}{}{1}
\resultdef{rayco4/excavator_C_r4_Blearnqv2}{lpips}{0.086}{}{1}
\resultdef{rayco4/excavator_C_r4_Blearnqv2}{mask_lpips}{0.125}{}{1}
\resultdef{rayco4/excavator_C_r4_Blearnqv2}{mask_psnr}{26.71}{}{1}
\resultdef{rayco4/excavator_C_r4_Blearnqv2}{mask_ssim}{0.802}{}{1}
\resultdef{rayco4/excavator_C_r4_Blearnqv2}{mid_lpips}{0.099}{}{1}
\resultdef{rayco4/excavator_C_r4_Blearnqv2}{mid_mask_lpips}{0.145}{}{1}
\resultdef{rayco4/excavator_C_r4_Blearnqv2}{mid_mask_psnr}{25.48}{}{1}
\resultdef{rayco4/excavator_C_r4_Blearnqv2}{mid_mask_ssim}{0.778}{}{1}
\resultdef{rayco4/excavator_C_r4_Blearnqv2}{mid_psnr}{30.60}{}{1}
\resultdef{rayco4/excavator_C_r4_Blearnqv2}{mid_ssim}{0.909}{}{1}
\resultdef{rayco4/excavator_C_r4_Blearnqv2}{n_dynamic}{33931}{}{1}
\resultdef{rayco4/excavator_C_r4_Blearnqv2}{n_static}{51240}{}{1}
\resultdef{rayco4/excavator_C_r4_Blearnqv2}{psnr}{31.67}{}{1}
\resultdef{rayco4/excavator_C_r4_Blearnqv2}{ssim}{0.917}{}{1}
\resultdef{rayco4/excavator_C_r4_Blearnqv2}{train_minutes}{93}{}{1}
\resultdef{rayco4/excavator_D_r4_ABv2}{iter_ms_p50}{188}{}{1}
\resultdef{rayco4/excavator_D_r4_ABv2}{iter_ms_p95}{290}{}{1}
\resultdef{rayco4/excavator_D_r4_ABv2}{lpips}{0.114}{}{1}
\resultdef{rayco4/excavator_D_r4_ABv2}{mask_lpips}{0.168}{}{1}
\resultdef{rayco4/excavator_D_r4_ABv2}{mask_psnr}{23.93}{}{1}
\resultdef{rayco4/excavator_D_r4_ABv2}{mask_ssim}{0.754}{}{1}
\resultdef{rayco4/excavator_D_r4_ABv2}{mid_lpips}{0.142}{}{1}
\resultdef{rayco4/excavator_D_r4_ABv2}{mid_mask_lpips}{0.204}{}{1}
\resultdef{rayco4/excavator_D_r4_ABv2}{mid_mask_psnr}{22.51}{}{1}
\resultdef{rayco4/excavator_D_r4_ABv2}{mid_mask_ssim}{0.729}{}{1}
\resultdef{rayco4/excavator_D_r4_ABv2}{mid_psnr}{27.47}{}{1}
\resultdef{rayco4/excavator_D_r4_ABv2}{mid_ssim}{0.885}{}{1}
\resultdef{rayco4/excavator_D_r4_ABv2}{n_dynamic}{20384}{}{1}
\resultdef{rayco4/excavator_D_r4_ABv2}{n_static}{72154}{}{1}
\resultdef{rayco4/excavator_D_r4_ABv2}{psnr}{28.85}{}{1}
\resultdef{rayco4/excavator_D_r4_ABv2}{ssim}{0.897}{}{1}
\resultdef{rayco4/excavator_D_r4_ABv2}{train_minutes}{90}{}{1}
\resultdef{rayco4/excavator_D_r4_Aattr}{iter_ms_p50}{125}{}{1}
\resultdef{rayco4/excavator_D_r4_Aattr}{iter_ms_p95}{188}{}{1}
\resultdef{rayco4/excavator_D_r4_Aattr}{lpips}{0.118}{}{1}
\resultdef{rayco4/excavator_D_r4_Aattr}{mask_lpips}{0.169}{}{1}
\resultdef{rayco4/excavator_D_r4_Aattr}{mask_psnr}{24.05}{}{1}
\resultdef{rayco4/excavator_D_r4_Aattr}{mask_ssim}{0.757}{}{1}
\resultdef{rayco4/excavator_D_r4_Aattr}{mid_lpips}{0.142}{}{1}
\resultdef{rayco4/excavator_D_r4_Aattr}{mid_mask_lpips}{0.201}{}{1}
\resultdef{rayco4/excavator_D_r4_Aattr}{mid_mask_psnr}{22.82}{}{1}
\resultdef{rayco4/excavator_D_r4_Aattr}{mid_mask_ssim}{0.733}{}{1}
\resultdef{rayco4/excavator_D_r4_Aattr}{mid_psnr}{27.54}{}{1}
\resultdef{rayco4/excavator_D_r4_Aattr}{mid_ssim}{0.885}{}{1}
\resultdef{rayco4/excavator_D_r4_Aattr}{n_dynamic}{25088}{}{1}
\resultdef{rayco4/excavator_D_r4_Aattr}{n_static}{67772}{}{1}
\resultdef{rayco4/excavator_D_r4_Aattr}{psnr}{28.75}{}{1}
\resultdef{rayco4/excavator_D_r4_Aattr}{ssim}{0.896}{}{1}
\resultdef{rayco4/excavator_D_r4_Aattr}{train_minutes}{66}{}{1}
\resultdef{rayco4/excavator_D_r4_Blearnqv2}{iter_ms_p50}{194}{}{1}
\resultdef{rayco4/excavator_D_r4_Blearnqv2}{iter_ms_p95}{310}{}{1}
\resultdef{rayco4/excavator_D_r4_Blearnqv2}{lpips}{0.119}{}{1}
\resultdef{rayco4/excavator_D_r4_Blearnqv2}{mask_lpips}{0.169}{}{1}
\resultdef{rayco4/excavator_D_r4_Blearnqv2}{mask_psnr}{23.99}{}{1}
\resultdef{rayco4/excavator_D_r4_Blearnqv2}{mask_ssim}{0.752}{}{1}
\resultdef{rayco4/excavator_D_r4_Blearnqv2}{mid_lpips}{0.149}{}{1}
\resultdef{rayco4/excavator_D_r4_Blearnqv2}{mid_mask_lpips}{0.209}{}{1}
\resultdef{rayco4/excavator_D_r4_Blearnqv2}{mid_mask_psnr}{22.55}{}{1}
\resultdef{rayco4/excavator_D_r4_Blearnqv2}{mid_mask_ssim}{0.726}{}{1}
\resultdef{rayco4/excavator_D_r4_Blearnqv2}{mid_psnr}{27.34}{}{1}
\resultdef{rayco4/excavator_D_r4_Blearnqv2}{mid_ssim}{0.882}{}{1}
\resultdef{rayco4/excavator_D_r4_Blearnqv2}{n_dynamic}{27492}{}{1}
\resultdef{rayco4/excavator_D_r4_Blearnqv2}{n_static}{67986}{}{1}
\resultdef{rayco4/excavator_D_r4_Blearnqv2}{psnr}{28.78}{}{1}
\resultdef{rayco4/excavator_D_r4_Blearnqv2}{ssim}{0.895}{}{1}
\resultdef{rayco4/excavator_D_r4_Blearnqv2}{train_minutes}{94}{}{1}
\resultdef{rayco4/jeep_posefix_C_r4_ABv2}{iter_ms_p50}{176}{}{1}
\resultdef{rayco4/jeep_posefix_C_r4_ABv2}{iter_ms_p95}{317}{}{1}
\resultdef{rayco4/jeep_posefix_C_r4_ABv2}{lpips}{0.058}{}{1}
\resultdef{rayco4/jeep_posefix_C_r4_ABv2}{mask_lpips}{0.142}{}{1}
\resultdef{rayco4/jeep_posefix_C_r4_ABv2}{mask_psnr}{25.31}{}{1}
\resultdef{rayco4/jeep_posefix_C_r4_ABv2}{mask_ssim}{0.729}{}{1}
\resultdef{rayco4/jeep_posefix_C_r4_ABv2}{mid_lpips}{0.062}{}{1}
\resultdef{rayco4/jeep_posefix_C_r4_ABv2}{mid_mask_lpips}{0.150}{}{1}
\resultdef{rayco4/jeep_posefix_C_r4_ABv2}{mid_mask_psnr}{24.80}{}{1}
\resultdef{rayco4/jeep_posefix_C_r4_ABv2}{mid_mask_ssim}{0.713}{}{1}
\resultdef{rayco4/jeep_posefix_C_r4_ABv2}{mid_psnr}{30.15}{}{1}
\resultdef{rayco4/jeep_posefix_C_r4_ABv2}{mid_ssim}{0.877}{}{1}
\resultdef{rayco4/jeep_posefix_C_r4_ABv2}{n_dynamic}{20915}{}{1}
\resultdef{rayco4/jeep_posefix_C_r4_ABv2}{n_static}{80437}{}{1}
\resultdef{rayco4/jeep_posefix_C_r4_ABv2}{psnr}{30.71}{}{1}
\resultdef{rayco4/jeep_posefix_C_r4_ABv2}{ssim}{0.883}{}{1}
\resultdef{rayco4/jeep_posefix_C_r4_ABv2}{train_minutes}{89}{}{1}
\resultdef{rayco4/jeep_posefix_C_r4_Aattr}{iter_ms_p50}{70}{}{1}
\resultdef{rayco4/jeep_posefix_C_r4_Aattr}{iter_ms_p95}{114}{}{1}
\resultdef{rayco4/jeep_posefix_C_r4_Aattr}{lpips}{0.058}{}{1}
\resultdef{rayco4/jeep_posefix_C_r4_Aattr}{mask_lpips}{0.141}{}{1}
\resultdef{rayco4/jeep_posefix_C_r4_Aattr}{mask_psnr}{25.28}{}{1}
\resultdef{rayco4/jeep_posefix_C_r4_Aattr}{mask_ssim}{0.726}{}{1}
\resultdef{rayco4/jeep_posefix_C_r4_Aattr}{mid_lpips}{0.061}{}{1}
\resultdef{rayco4/jeep_posefix_C_r4_Aattr}{mid_mask_lpips}{0.148}{}{1}
\resultdef{rayco4/jeep_posefix_C_r4_Aattr}{mid_mask_psnr}{24.77}{}{1}
\resultdef{rayco4/jeep_posefix_C_r4_Aattr}{mid_mask_ssim}{0.707}{}{1}
\resultdef{rayco4/jeep_posefix_C_r4_Aattr}{mid_psnr}{30.12}{}{1}
\resultdef{rayco4/jeep_posefix_C_r4_Aattr}{mid_ssim}{0.877}{}{1}
\resultdef{rayco4/jeep_posefix_C_r4_Aattr}{n_dynamic}{20070}{}{1}
\resultdef{rayco4/jeep_posefix_C_r4_Aattr}{n_static}{75139}{}{1}
\resultdef{rayco4/jeep_posefix_C_r4_Aattr}{psnr}{30.68}{}{1}
\resultdef{rayco4/jeep_posefix_C_r4_Aattr}{ssim}{0.882}{}{1}
\resultdef{rayco4/jeep_posefix_C_r4_Aattr}{train_minutes}{38}{}{1}
\resultdef{rayco4/jeep_posefix_C_r4_Blearnqv2}{iter_ms_p50}{191}{}{1}
\resultdef{rayco4/jeep_posefix_C_r4_Blearnqv2}{iter_ms_p95}{301}{}{1}
\resultdef{rayco4/jeep_posefix_C_r4_Blearnqv2}{lpips}{0.054}{}{1}
\resultdef{rayco4/jeep_posefix_C_r4_Blearnqv2}{mask_lpips}{0.128}{}{1}
\resultdef{rayco4/jeep_posefix_C_r4_Blearnqv2}{mask_psnr}{25.63}{}{1}
\resultdef{rayco4/jeep_posefix_C_r4_Blearnqv2}{mask_ssim}{0.740}{}{1}
\resultdef{rayco4/jeep_posefix_C_r4_Blearnqv2}{mid_lpips}{0.058}{}{1}
\resultdef{rayco4/jeep_posefix_C_r4_Blearnqv2}{mid_mask_lpips}{0.137}{}{1}
\resultdef{rayco4/jeep_posefix_C_r4_Blearnqv2}{mid_mask_psnr}{24.98}{}{1}
\resultdef{rayco4/jeep_posefix_C_r4_Blearnqv2}{mid_mask_ssim}{0.717}{}{1}
\resultdef{rayco4/jeep_posefix_C_r4_Blearnqv2}{mid_psnr}{30.18}{}{1}
\resultdef{rayco4/jeep_posefix_C_r4_Blearnqv2}{mid_ssim}{0.878}{}{1}
\resultdef{rayco4/jeep_posefix_C_r4_Blearnqv2}{n_dynamic}{25483}{}{1}
\resultdef{rayco4/jeep_posefix_C_r4_Blearnqv2}{n_static}{73710}{}{1}
\resultdef{rayco4/jeep_posefix_C_r4_Blearnqv2}{psnr}{30.85}{}{1}
\resultdef{rayco4/jeep_posefix_C_r4_Blearnqv2}{ssim}{0.884}{}{1}
\resultdef{rayco4/jeep_posefix_C_r4_Blearnqv2}{train_minutes}{91}{}{1}
\resultdef{rays/local_bird_C_rt03-drop10}{iter_ms_p50}{256}{}{1}
\resultdef{rays/local_bird_C_rt03-drop10}{iter_ms_p95}{1045}{}{1}
\resultdef{rays/local_bird_C_rt03-drop10}{lpips}{0.081}{}{1}
\resultdef{rays/local_bird_C_rt03-drop10}{mask_lpips}{0.192}{}{1}
\resultdef{rays/local_bird_C_rt03-drop10}{mask_psnr}{23.83}{}{1}
\resultdef{rays/local_bird_C_rt03-drop10}{mask_ssim}{0.727}{}{1}
\resultdef{rays/local_bird_C_rt03-drop10}{mid_lpips}{0.091}{}{1}
\resultdef{rays/local_bird_C_rt03-drop10}{mid_mask_lpips}{0.224}{}{1}
\resultdef{rays/local_bird_C_rt03-drop10}{mid_mask_psnr}{22.76}{}{1}
\resultdef{rays/local_bird_C_rt03-drop10}{mid_mask_ssim}{0.716}{}{1}
\resultdef{rays/local_bird_C_rt03-drop10}{mid_psnr}{30.12}{}{1}
\resultdef{rays/local_bird_C_rt03-drop10}{mid_ssim}{0.891}{}{1}
\resultdef{rays/local_bird_C_rt03-drop10}{n_dynamic}{61007}{}{1}
\resultdef{rays/local_bird_C_rt03-drop10}{n_static}{97662}{}{1}
\resultdef{rays/local_bird_C_rt03-drop10}{psnr}{31.08}{}{1}
\resultdef{rays/local_bird_C_rt03-drop10}{ssim}{0.894}{}{1}
\resultdef{rays/local_bird_C_rt03-drop10}{train_minutes}{186}{}{1}
\resultdef{rays/ref_bird_C_bases-evL1-cgrad-drop10}{iter_ms_p50}{94}{}{1}
\resultdef{rays/ref_bird_C_bases-evL1-cgrad-drop10}{iter_ms_p95}{111}{}{1}
\resultdef{rays/ref_bird_C_bases-evL1-cgrad-drop10}{lpips}{0.072}{}{1}
\resultdef{rays/ref_bird_C_bases-evL1-cgrad-drop10}{mask_lpips}{0.158}{}{1}
\resultdef{rays/ref_bird_C_bases-evL1-cgrad-drop10}{mask_psnr}{25.12}{}{1}
\resultdef{rays/ref_bird_C_bases-evL1-cgrad-drop10}{mask_ssim}{0.738}{}{1}
\resultdef{rays/ref_bird_C_bases-evL1-cgrad-drop10}{mid_lpips}{0.082}{}{1}
\resultdef{rays/ref_bird_C_bases-evL1-cgrad-drop10}{mid_mask_lpips}{0.184}{}{1}
\resultdef{rays/ref_bird_C_bases-evL1-cgrad-drop10}{mid_mask_psnr}{23.92}{}{1}
\resultdef{rays/ref_bird_C_bases-evL1-cgrad-drop10}{mid_mask_ssim}{0.722}{}{1}
\resultdef{rays/ref_bird_C_bases-evL1-cgrad-drop10}{mid_psnr}{30.78}{}{1}
\resultdef{rays/ref_bird_C_bases-evL1-cgrad-drop10}{mid_ssim}{0.890}{}{1}
\resultdef{rays/ref_bird_C_bases-evL1-cgrad-drop10}{n_dynamic}{49329}{}{1}
\resultdef{rays/ref_bird_C_bases-evL1-cgrad-drop10}{n_static}{94606}{}{1}
\resultdef{rays/ref_bird_C_bases-evL1-cgrad-drop10}{psnr}{31.75}{}{1}
\resultdef{rays/ref_bird_C_bases-evL1-cgrad-drop10}{ssim}{0.894}{}{1}
\resultdef{rays/ref_bird_C_bases-evL1-cgrad-drop10}{train_minutes}{42}{}{1}
\resultdef{rays/ref_excavator_C_cgrad-drop10-shw}{iter_ms_p50}{94}{}{1}
\resultdef{rays/ref_excavator_C_cgrad-drop10-shw}{iter_ms_p95}{109}{}{1}
\resultdef{rays/ref_excavator_C_cgrad-drop10-shw}{lpips}{0.102}{}{1}
\resultdef{rays/ref_excavator_C_cgrad-drop10-shw}{mask_lpips}{0.148}{}{1}
\resultdef{rays/ref_excavator_C_cgrad-drop10-shw}{mask_psnr}{25.90}{}{1}
\resultdef{rays/ref_excavator_C_cgrad-drop10-shw}{mask_ssim}{0.787}{}{1}
\resultdef{rays/ref_excavator_C_cgrad-drop10-shw}{mid_lpips}{0.116}{}{1}
\resultdef{rays/ref_excavator_C_cgrad-drop10-shw}{mid_mask_lpips}{0.169}{}{1}
\resultdef{rays/ref_excavator_C_cgrad-drop10-shw}{mid_mask_psnr}{24.65}{}{1}
\resultdef{rays/ref_excavator_C_cgrad-drop10-shw}{mid_mask_ssim}{0.767}{}{1}
\resultdef{rays/ref_excavator_C_cgrad-drop10-shw}{mid_psnr}{29.65}{}{1}
\resultdef{rays/ref_excavator_C_cgrad-drop10-shw}{mid_ssim}{0.902}{}{1}
\resultdef{rays/ref_excavator_C_cgrad-drop10-shw}{n_dynamic}{35144}{}{1}
\resultdef{rays/ref_excavator_C_cgrad-drop10-shw}{n_static}{58281}{}{1}
\resultdef{rays/ref_excavator_C_cgrad-drop10-shw}{psnr}{30.74}{}{1}
\resultdef{rays/ref_excavator_C_cgrad-drop10-shw}{ssim}{0.909}{}{1}
\resultdef{rays/ref_excavator_C_cgrad-drop10-shw}{train_minutes}{42}{}{1}
\resultdef{rays/ref_jeep_C_cgrad-drop10-shw}{iter_ms_p50}{65}{}{1}
\resultdef{rays/ref_jeep_C_cgrad-drop10-shw}{iter_ms_p95}{97}{}{1}
\resultdef{rays/ref_jeep_C_cgrad-drop10-shw}{lpips}{0.079}{}{1}
\resultdef{rays/ref_jeep_C_cgrad-drop10-shw}{mask_lpips}{0.212}{}{1}
\resultdef{rays/ref_jeep_C_cgrad-drop10-shw}{mask_psnr}{23.31}{}{1}
\resultdef{rays/ref_jeep_C_cgrad-drop10-shw}{mask_ssim}{0.665}{}{1}
\resultdef{rays/ref_jeep_C_cgrad-drop10-shw}{mid_lpips}{0.082}{}{1}
\resultdef{rays/ref_jeep_C_cgrad-drop10-shw}{mid_mask_lpips}{0.217}{}{1}
\resultdef{rays/ref_jeep_C_cgrad-drop10-shw}{mid_mask_psnr}{22.76}{}{1}
\resultdef{rays/ref_jeep_C_cgrad-drop10-shw}{mid_mask_ssim}{0.650}{}{1}
\resultdef{rays/ref_jeep_C_cgrad-drop10-shw}{mid_psnr}{28.72}{}{1}
\resultdef{rays/ref_jeep_C_cgrad-drop10-shw}{mid_ssim}{0.860}{}{1}
\resultdef{rays/ref_jeep_C_cgrad-drop10-shw}{n_dynamic}{80544}{}{1}
\resultdef{rays/ref_jeep_C_cgrad-drop10-shw}{n_static}{87891}{}{1}
\resultdef{rays/ref_jeep_C_cgrad-drop10-shw}{psnr}{29.25}{}{1}
\resultdef{rays/ref_jeep_C_cgrad-drop10-shw}{ssim}{0.865}{}{1}
\resultdef{rays/ref_jeep_C_cgrad-drop10-shw}{train_minutes}{30}{}{1}
\resultdef{rays/ref_sunflower_C_cgrad-drop10-shw}{iter_ms_p50}{79}{}{1}
\resultdef{rays/ref_sunflower_C_cgrad-drop10-shw}{iter_ms_p95}{95}{}{1}
\resultdef{rays/ref_sunflower_C_cgrad-drop10-shw}{lpips}{0.053}{}{1}
\resultdef{rays/ref_sunflower_C_cgrad-drop10-shw}{mask_lpips}{0.077}{}{1}
\resultdef{rays/ref_sunflower_C_cgrad-drop10-shw}{mask_psnr}{24.27}{}{1}
\resultdef{rays/ref_sunflower_C_cgrad-drop10-shw}{mask_ssim}{0.782}{}{1}
\resultdef{rays/ref_sunflower_C_cgrad-drop10-shw}{mid_lpips}{0.061}{}{1}
\resultdef{rays/ref_sunflower_C_cgrad-drop10-shw}{mid_mask_lpips}{0.099}{}{1}
\resultdef{rays/ref_sunflower_C_cgrad-drop10-shw}{mid_mask_psnr}{22.59}{}{1}
\resultdef{rays/ref_sunflower_C_cgrad-drop10-shw}{mid_mask_ssim}{0.756}{}{1}
\resultdef{rays/ref_sunflower_C_cgrad-drop10-shw}{mid_psnr}{29.29}{}{1}
\resultdef{rays/ref_sunflower_C_cgrad-drop10-shw}{mid_ssim}{0.891}{}{1}
\resultdef{rays/ref_sunflower_C_cgrad-drop10-shw}{n_dynamic}{10161}{}{1}
\resultdef{rays/ref_sunflower_C_cgrad-drop10-shw}{n_static}{118664}{}{1}
\resultdef{rays/ref_sunflower_C_cgrad-drop10-shw}{psnr}{30.22}{}{1}
\resultdef{rays/ref_sunflower_C_cgrad-drop10-shw}{ssim}{0.895}{}{1}
\resultdef{rays/ref_sunflower_C_cgrad-drop10-shw}{train_minutes}{35}{}{1}
\resultdef{recovery/bird_B_bases-evtides-drop10}{iter_ms_p50}{87}{1}{3}
\resultdef{recovery/bird_B_bases-evtides-drop10}{iter_ms_p95}{103}{1}{3}
\resultdef{recovery/bird_B_bases-evtides-drop10}{lpips}{0.064}{0.000}{3}
\resultdef{recovery/bird_B_bases-evtides-drop10}{mask_lpips}{0.138}{0.001}{3}
\resultdef{recovery/bird_B_bases-evtides-drop10}{mask_psnr}{27.01}{0.07}{3}
\resultdef{recovery/bird_B_bases-evtides-drop10}{mask_ssim}{0.778}{0.001}{3}
\resultdef{recovery/bird_B_bases-evtides-drop10}{mid_lpips}{0.066}{0.000}{3}
\resultdef{recovery/bird_B_bases-evtides-drop10}{mid_mask_lpips}{0.148}{0.001}{3}
\resultdef{recovery/bird_B_bases-evtides-drop10}{mid_mask_psnr}{26.39}{0.06}{3}
\resultdef{recovery/bird_B_bases-evtides-drop10}{mid_mask_ssim}{0.767}{0.001}{3}
\resultdef{recovery/bird_B_bases-evtides-drop10}{mid_psnr}{32.87}{0.06}{3}
\resultdef{recovery/bird_B_bases-evtides-drop10}{mid_ssim}{0.901}{0.000}{3}
\resultdef{recovery/bird_B_bases-evtides-drop10}{n_dynamic}{23279}{1825}{3}
\resultdef{recovery/bird_B_bases-evtides-drop10}{n_static}{66823}{6120}{3}
\resultdef{recovery/bird_B_bases-evtides-drop10}{psnr}{33.25}{0.06}{3}
\resultdef{recovery/bird_B_bases-evtides-drop10}{ssim}{0.903}{0.000}{3}
\resultdef{recovery/bird_B_bases-evtides-drop10}{tides_auc_g2s}{0.593}{0.004}{3}
\resultdef{recovery/bird_B_bases-evtides-drop10}{tides_auc_s2g}{0.911}{0.013}{3}
\resultdef{recovery/bird_B_bases-evtides-drop10}{tides_f1}{0.638}{0.008}{3}
\resultdef{recovery/bird_B_bases-evtides-drop10}{tides_f1_off}{0.627}{0.007}{3}
\resultdef{recovery/bird_B_bases-evtides-drop10}{tides_f1_on}{0.650}{0.009}{3}
\resultdef{recovery/bird_B_bases-evtides-drop10}{tides_lnn}{0.333}{0.007}{3}
\resultdef{recovery/bird_B_bases-evtides-drop10}{tides_ratio}{0.53}{0.02}{3}
\resultdef{recovery/bird_B_bases-evtides-drop10}{train_minutes}{39}{0}{3}
\resultdef{recovery/bird_B_bases-evtides-drop10-mft}{iter_ms_p50}{94}{17}{3}
\resultdef{recovery/bird_B_bases-evtides-drop10-mft}{iter_ms_p95}{112}{20}{3}
\resultdef{recovery/bird_B_bases-evtides-drop10-mft}{lpips}{0.070}{0.000}{3}
\resultdef{recovery/bird_B_bases-evtides-drop10-mft}{mask_lpips}{0.161}{0.001}{3}
\resultdef{recovery/bird_B_bases-evtides-drop10-mft}{mask_psnr}{25.87}{0.08}{3}
\resultdef{recovery/bird_B_bases-evtides-drop10-mft}{mask_ssim}{0.767}{0.001}{3}
\resultdef{recovery/bird_B_bases-evtides-drop10-mft}{mid_lpips}{0.073}{0.000}{3}
\resultdef{recovery/bird_B_bases-evtides-drop10-mft}{mid_mask_lpips}{0.172}{0.002}{3}
\resultdef{recovery/bird_B_bases-evtides-drop10-mft}{mid_mask_psnr}{25.39}{0.11}{3}
\resultdef{recovery/bird_B_bases-evtides-drop10-mft}{mid_mask_ssim}{0.757}{0.001}{3}
\resultdef{recovery/bird_B_bases-evtides-drop10-mft}{mid_psnr}{32.15}{0.09}{3}
\resultdef{recovery/bird_B_bases-evtides-drop10-mft}{mid_ssim}{0.899}{0.000}{3}
\resultdef{recovery/bird_B_bases-evtides-drop10-mft}{n_dynamic}{22567}{1597}{3}
\resultdef{recovery/bird_B_bases-evtides-drop10-mft}{n_static}{84526}{8513}{3}
\resultdef{recovery/bird_B_bases-evtides-drop10-mft}{psnr}{32.49}{0.06}{3}
\resultdef{recovery/bird_B_bases-evtides-drop10-mft}{ssim}{0.900}{0.000}{3}
\resultdef{recovery/bird_B_bases-evtides-drop10-mft}{train_minutes}{42}{8}{3}
\resultdef{recovery/bird_B_bases-evtides-drop10-vbirth}{iter_ms_p50}{80}{15}{3}
\resultdef{recovery/bird_B_bases-evtides-drop10-vbirth}{iter_ms_p95}{97}{16}{3}
\resultdef{recovery/bird_B_bases-evtides-drop10-vbirth}{lpips}{0.064}{0.001}{3}
\resultdef{recovery/bird_B_bases-evtides-drop10-vbirth}{mask_lpips}{0.137}{0.003}{3}
\resultdef{recovery/bird_B_bases-evtides-drop10-vbirth}{mask_psnr}{27.05}{0.12}{3}
\resultdef{recovery/bird_B_bases-evtides-drop10-vbirth}{mask_ssim}{0.780}{0.001}{3}
\resultdef{recovery/bird_B_bases-evtides-drop10-vbirth}{mid_lpips}{0.066}{0.001}{3}
\resultdef{recovery/bird_B_bases-evtides-drop10-vbirth}{mid_mask_lpips}{0.148}{0.002}{3}
\resultdef{recovery/bird_B_bases-evtides-drop10-vbirth}{mid_mask_psnr}{26.41}{0.10}{3}
\resultdef{recovery/bird_B_bases-evtides-drop10-vbirth}{mid_mask_ssim}{0.769}{0.001}{3}
\resultdef{recovery/bird_B_bases-evtides-drop10-vbirth}{mid_psnr}{32.89}{0.08}{3}
\resultdef{recovery/bird_B_bases-evtides-drop10-vbirth}{mid_ssim}{0.901}{0.000}{3}
\resultdef{recovery/bird_B_bases-evtides-drop10-vbirth}{n_dynamic}{24153}{2188}{3}
\resultdef{recovery/bird_B_bases-evtides-drop10-vbirth}{n_static}{62227}{3266}{3}
\resultdef{recovery/bird_B_bases-evtides-drop10-vbirth}{psnr}{33.29}{0.08}{3}
\resultdef{recovery/bird_B_bases-evtides-drop10-vbirth}{ssim}{0.903}{0.000}{3}
\resultdef{recovery/bird_B_bases-evtides-drop10-vbirth}{tides_auc_g2s}{0.596}{0.002}{3}
\resultdef{recovery/bird_B_bases-evtides-drop10-vbirth}{tides_auc_s2g}{0.923}{0.003}{3}
\resultdef{recovery/bird_B_bases-evtides-drop10-vbirth}{tides_f1}{0.648}{0.002}{3}
\resultdef{recovery/bird_B_bases-evtides-drop10-vbirth}{tides_f1_off}{0.632}{0.007}{3}
\resultdef{recovery/bird_B_bases-evtides-drop10-vbirth}{tides_f1_on}{0.665}{0.003}{3}
\resultdef{recovery/bird_B_bases-evtides-drop10-vbirth}{tides_lnn}{0.325}{0.003}{3}
\resultdef{recovery/bird_B_bases-evtides-drop10-vbirth}{tides_ratio}{0.52}{0.02}{3}
\resultdef{recovery/bird_B_bases-evtides-drop10-vbirth}{train_minutes}{36}{6}{3}
\resultdef{recovery/bird_B_bases-evtides-drop10-vmft}{iter_ms_p50}{109}{2}{3}
\resultdef{recovery/bird_B_bases-evtides-drop10-vmft}{iter_ms_p95}{128}{1}{3}
\resultdef{recovery/bird_B_bases-evtides-drop10-vmft}{lpips}{0.069}{0.001}{3}
\resultdef{recovery/bird_B_bases-evtides-drop10-vmft}{mask_lpips}{0.158}{0.002}{3}
\resultdef{recovery/bird_B_bases-evtides-drop10-vmft}{mask_psnr}{25.92}{0.05}{3}
\resultdef{recovery/bird_B_bases-evtides-drop10-vmft}{mask_ssim}{0.768}{0.001}{3}
\resultdef{recovery/bird_B_bases-evtides-drop10-vmft}{mid_lpips}{0.073}{0.001}{3}
\resultdef{recovery/bird_B_bases-evtides-drop10-vmft}{mid_mask_lpips}{0.169}{0.002}{3}
\resultdef{recovery/bird_B_bases-evtides-drop10-vmft}{mid_mask_psnr}{25.40}{0.09}{3}
\resultdef{recovery/bird_B_bases-evtides-drop10-vmft}{mid_mask_ssim}{0.757}{0.002}{3}
\resultdef{recovery/bird_B_bases-evtides-drop10-vmft}{mid_psnr}{32.17}{0.08}{3}
\resultdef{recovery/bird_B_bases-evtides-drop10-vmft}{mid_ssim}{0.899}{0.000}{3}
\resultdef{recovery/bird_B_bases-evtides-drop10-vmft}{n_dynamic}{24358}{2513}{3}
\resultdef{recovery/bird_B_bases-evtides-drop10-vmft}{n_static}{81771}{1235}{3}
\resultdef{recovery/bird_B_bases-evtides-drop10-vmft}{psnr}{32.56}{0.05}{3}
\resultdef{recovery/bird_B_bases-evtides-drop10-vmft}{ssim}{0.901}{0.000}{3}
\resultdef{recovery/bird_B_bases-evtides-drop10-vmft}{train_minutes}{49}{1}{3}
\resultdef{recovery/bird_B_bases-evtides-drop10-vseed}{iter_ms_p50}{79}{15}{3}
\resultdef{recovery/bird_B_bases-evtides-drop10-vseed}{iter_ms_p95}{95}{17}{3}
\resultdef{recovery/bird_B_bases-evtides-drop10-vseed}{lpips}{0.064}{0.000}{3}
\resultdef{recovery/bird_B_bases-evtides-drop10-vseed}{mask_lpips}{0.138}{0.001}{3}
\resultdef{recovery/bird_B_bases-evtides-drop10-vseed}{mask_psnr}{27.01}{0.07}{3}
\resultdef{recovery/bird_B_bases-evtides-drop10-vseed}{mask_ssim}{0.778}{0.002}{3}
\resultdef{recovery/bird_B_bases-evtides-drop10-vseed}{mid_lpips}{0.067}{0.000}{3}
\resultdef{recovery/bird_B_bases-evtides-drop10-vseed}{mid_mask_lpips}{0.149}{0.002}{3}
\resultdef{recovery/bird_B_bases-evtides-drop10-vseed}{mid_mask_psnr}{26.34}{0.08}{3}
\resultdef{recovery/bird_B_bases-evtides-drop10-vseed}{mid_mask_ssim}{0.766}{0.002}{3}
\resultdef{recovery/bird_B_bases-evtides-drop10-vseed}{mid_psnr}{32.64}{0.06}{3}
\resultdef{recovery/bird_B_bases-evtides-drop10-vseed}{mid_ssim}{0.899}{0.001}{3}
\resultdef{recovery/bird_B_bases-evtides-drop10-vseed}{n_dynamic}{27452}{3290}{3}
\resultdef{recovery/bird_B_bases-evtides-drop10-vseed}{n_static}{61905}{3829}{3}
\resultdef{recovery/bird_B_bases-evtides-drop10-vseed}{psnr}{33.09}{0.04}{3}
\resultdef{recovery/bird_B_bases-evtides-drop10-vseed}{ssim}{0.901}{0.000}{3}
\resultdef{recovery/bird_B_bases-evtides-drop10-vseed}{tides_auc_g2s}{0.602}{0.007}{3}
\resultdef{recovery/bird_B_bases-evtides-drop10-vseed}{tides_auc_s2g}{0.913}{0.005}{3}
\resultdef{recovery/bird_B_bases-evtides-drop10-vseed}{tides_f1}{0.647}{0.006}{3}
\resultdef{recovery/bird_B_bases-evtides-drop10-vseed}{tides_f1_off}{0.632}{0.012}{3}
\resultdef{recovery/bird_B_bases-evtides-drop10-vseed}{tides_f1_on}{0.663}{0.001}{3}
\resultdef{recovery/bird_B_bases-evtides-drop10-vseed}{tides_lnn}{0.326}{0.006}{3}
\resultdef{recovery/bird_B_bases-evtides-drop10-vseed}{tides_ratio}{0.56}{0.02}{3}
\resultdef{recovery/bird_B_bases-evtides-drop10-vseed}{train_minutes}{36}{7}{3}
\resultdef{recovery/bird_B_bases-rgb}{iter_ms_p50}{20}{0}{2}
\resultdef{recovery/bird_B_bases-rgb}{iter_ms_p95}{23}{0}{2}
\resultdef{recovery/bird_B_bases-rgb}{lpips}{0.062}{0.000}{2}
\resultdef{recovery/bird_B_bases-rgb}{mask_lpips}{0.145}{0.002}{2}
\resultdef{recovery/bird_B_bases-rgb}{mask_psnr}{24.37}{0.12}{2}
\resultdef{recovery/bird_B_bases-rgb}{mask_ssim}{0.737}{0.001}{2}
\resultdef{recovery/bird_B_bases-rgb}{mid_lpips}{0.069}{0.000}{2}
\resultdef{recovery/bird_B_bases-rgb}{mid_mask_lpips}{0.168}{0.003}{2}
\resultdef{recovery/bird_B_bases-rgb}{mid_mask_psnr}{23.60}{0.11}{2}
\resultdef{recovery/bird_B_bases-rgb}{mid_mask_ssim}{0.724}{0.001}{2}
\resultdef{recovery/bird_B_bases-rgb}{mid_psnr}{31.05}{0.01}{2}
\resultdef{recovery/bird_B_bases-rgb}{mid_ssim}{0.899}{0.000}{2}
\resultdef{recovery/bird_B_bases-rgb}{n_dynamic}{19352}{1265}{2}
\resultdef{recovery/bird_B_bases-rgb}{n_static}{77991}{2093}{2}
\resultdef{recovery/bird_B_bases-rgb}{psnr}{31.79}{0.03}{2}
\resultdef{recovery/bird_B_bases-rgb}{ssim}{0.902}{0.000}{2}
\resultdef{recovery/bird_B_bases-rgb}{train_minutes}{10}{0}{2}
\resultdef{recovery/bird_C_bases-evtides-drop10}{fwl}{1.024}{0.005}{3}
\resultdef{recovery/bird_C_bases-evtides-drop10}{fwl_obj}{1.053}{0.007}{3}
\resultdef{recovery/bird_C_bases-evtides-drop10}{iter_ms_p50}{81}{16}{3}
\resultdef{recovery/bird_C_bases-evtides-drop10}{iter_ms_p95}{98}{19}{3}
\resultdef{recovery/bird_C_bases-evtides-drop10}{lpips}{0.073}{0.003}{3}
\resultdef{recovery/bird_C_bases-evtides-drop10}{mask_lpips}{0.158}{0.005}{3}
\resultdef{recovery/bird_C_bases-evtides-drop10}{mask_psnr}{24.97}{0.13}{3}
\resultdef{recovery/bird_C_bases-evtides-drop10}{mask_ssim}{0.736}{0.001}{3}
\resultdef{recovery/bird_C_bases-evtides-drop10}{mid_lpips}{0.082}{0.003}{3}
\resultdef{recovery/bird_C_bases-evtides-drop10}{mid_mask_lpips}{0.185}{0.004}{3}
\resultdef{recovery/bird_C_bases-evtides-drop10}{mid_mask_psnr}{23.69}{0.08}{3}
\resultdef{recovery/bird_C_bases-evtides-drop10}{mid_mask_ssim}{0.718}{0.002}{3}
\resultdef{recovery/bird_C_bases-evtides-drop10}{mid_psnr}{30.42}{0.12}{3}
\resultdef{recovery/bird_C_bases-evtides-drop10}{mid_ssim}{0.888}{0.001}{3}
\resultdef{recovery/bird_C_bases-evtides-drop10}{n_dynamic}{41741}{5256}{3}
\resultdef{recovery/bird_C_bases-evtides-drop10}{n_static}{83040}{14986}{3}
\resultdef{recovery/bird_C_bases-evtides-drop10}{psnr}{31.38}{0.14}{3}
\resultdef{recovery/bird_C_bases-evtides-drop10}{ssim}{0.892}{0.001}{3}
\resultdef{recovery/bird_C_bases-evtides-drop10}{tides_auc_g2s}{0.578}{0.007}{3}
\resultdef{recovery/bird_C_bases-evtides-drop10}{tides_auc_s2g}{0.907}{0.009}{3}
\resultdef{recovery/bird_C_bases-evtides-drop10}{tides_f1}{0.609}{0.010}{3}
\resultdef{recovery/bird_C_bases-evtides-drop10}{tides_f1_off}{0.596}{0.013}{3}
\resultdef{recovery/bird_C_bases-evtides-drop10}{tides_f1_on}{0.622}{0.008}{3}
\resultdef{recovery/bird_C_bases-evtides-drop10}{tides_lnn}{0.342}{0.007}{3}
\resultdef{recovery/bird_C_bases-evtides-drop10}{tides_ratio}{0.55}{0.08}{3}
\resultdef{recovery/bird_C_bases-evtides-drop10}{train_minutes}{36}{7}{3}
\resultdef{recovery/bird_C_bases-evtides-drop10-mft}{iter_ms_p50}{98}{20}{3}
\resultdef{recovery/bird_C_bases-evtides-drop10-mft}{iter_ms_p95}{119}{23}{3}
\resultdef{recovery/bird_C_bases-evtides-drop10-mft}{lpips}{0.077}{0.003}{3}
\resultdef{recovery/bird_C_bases-evtides-drop10-mft}{mask_lpips}{0.176}{0.005}{3}
\resultdef{recovery/bird_C_bases-evtides-drop10-mft}{mask_psnr}{24.42}{0.16}{3}
\resultdef{recovery/bird_C_bases-evtides-drop10-mft}{mask_ssim}{0.729}{0.001}{3}
\resultdef{recovery/bird_C_bases-evtides-drop10-mft}{mid_lpips}{0.086}{0.002}{3}
\resultdef{recovery/bird_C_bases-evtides-drop10-mft}{mid_mask_lpips}{0.199}{0.003}{3}
\resultdef{recovery/bird_C_bases-evtides-drop10-mft}{mid_mask_psnr}{23.35}{0.14}{3}
\resultdef{recovery/bird_C_bases-evtides-drop10-mft}{mid_mask_ssim}{0.714}{0.001}{3}
\resultdef{recovery/bird_C_bases-evtides-drop10-mft}{mid_psnr}{30.19}{0.14}{3}
\resultdef{recovery/bird_C_bases-evtides-drop10-mft}{mid_ssim}{0.887}{0.000}{3}
\resultdef{recovery/bird_C_bases-evtides-drop10-mft}{n_dynamic}{34049}{5576}{3}
\resultdef{recovery/bird_C_bases-evtides-drop10-mft}{n_static}{104948}{24987}{3}
\resultdef{recovery/bird_C_bases-evtides-drop10-mft}{psnr}{31.08}{0.18}{3}
\resultdef{recovery/bird_C_bases-evtides-drop10-mft}{ssim}{0.891}{0.001}{3}
\resultdef{recovery/bird_C_bases-evtides-drop10-mft}{train_minutes}{44}{9}{3}
\resultdef{recovery/bird_C_bases-evtides-drop10-vbirth}{fwl}{1.028}{0.008}{3}
\resultdef{recovery/bird_C_bases-evtides-drop10-vbirth}{fwl_obj}{1.059}{0.021}{3}
\resultdef{recovery/bird_C_bases-evtides-drop10-vbirth}{iter_ms_p50}{82}{16}{3}
\resultdef{recovery/bird_C_bases-evtides-drop10-vbirth}{iter_ms_p95}{99}{19}{3}
\resultdef{recovery/bird_C_bases-evtides-drop10-vbirth}{lpips}{0.073}{0.002}{3}
\resultdef{recovery/bird_C_bases-evtides-drop10-vbirth}{mask_lpips}{0.157}{0.004}{3}
\resultdef{recovery/bird_C_bases-evtides-drop10-vbirth}{mask_psnr}{25.05}{0.13}{3}
\resultdef{recovery/bird_C_bases-evtides-drop10-vbirth}{mask_ssim}{0.737}{0.001}{3}
\resultdef{recovery/bird_C_bases-evtides-drop10-vbirth}{mid_lpips}{0.082}{0.001}{3}
\resultdef{recovery/bird_C_bases-evtides-drop10-vbirth}{mid_mask_lpips}{0.184}{0.002}{3}
\resultdef{recovery/bird_C_bases-evtides-drop10-vbirth}{mid_mask_psnr}{23.75}{0.12}{3}
\resultdef{recovery/bird_C_bases-evtides-drop10-vbirth}{mid_mask_ssim}{0.719}{0.002}{3}
\resultdef{recovery/bird_C_bases-evtides-drop10-vbirth}{mid_psnr}{30.45}{0.14}{3}
\resultdef{recovery/bird_C_bases-evtides-drop10-vbirth}{mid_ssim}{0.888}{0.001}{3}
\resultdef{recovery/bird_C_bases-evtides-drop10-vbirth}{n_dynamic}{43969}{4101}{3}
\resultdef{recovery/bird_C_bases-evtides-drop10-vbirth}{n_static}{71866}{12761}{3}
\resultdef{recovery/bird_C_bases-evtides-drop10-vbirth}{psnr}{31.44}{0.14}{3}
\resultdef{recovery/bird_C_bases-evtides-drop10-vbirth}{ssim}{0.892}{0.000}{3}
\resultdef{recovery/bird_C_bases-evtides-drop10-vbirth}{tides_auc_g2s}{0.579}{0.006}{3}
\resultdef{recovery/bird_C_bases-evtides-drop10-vbirth}{tides_auc_s2g}{0.913}{0.011}{3}
\resultdef{recovery/bird_C_bases-evtides-drop10-vbirth}{tides_f1}{0.611}{0.013}{3}
\resultdef{recovery/bird_C_bases-evtides-drop10-vbirth}{tides_f1_off}{0.598}{0.019}{3}
\resultdef{recovery/bird_C_bases-evtides-drop10-vbirth}{tides_f1_on}{0.623}{0.007}{3}
\resultdef{recovery/bird_C_bases-evtides-drop10-vbirth}{tides_lnn}{0.338}{0.009}{3}
\resultdef{recovery/bird_C_bases-evtides-drop10-vbirth}{tides_ratio}{0.53}{0.04}{3}
\resultdef{recovery/bird_C_bases-evtides-drop10-vbirth}{train_minutes}{37}{7}{3}
\resultdef{recovery/bird_C_bases-evtides-drop10-vbirthhyp}{fwl}{1.027}{0.006}{3}
\resultdef{recovery/bird_C_bases-evtides-drop10-vbirthhyp}{fwl_obj}{1.059}{0.020}{3}
\resultdef{recovery/bird_C_bases-evtides-drop10-vbirthhyp}{iter_ms_p50}{95}{1}{3}
\resultdef{recovery/bird_C_bases-evtides-drop10-vbirthhyp}{iter_ms_p95}{113}{1}{3}
\resultdef{recovery/bird_C_bases-evtides-drop10-vbirthhyp}{lpips}{0.072}{0.001}{3}
\resultdef{recovery/bird_C_bases-evtides-drop10-vbirthhyp}{mask_lpips}{0.158}{0.003}{3}
\resultdef{recovery/bird_C_bases-evtides-drop10-vbirthhyp}{mask_psnr}{24.99}{0.07}{3}
\resultdef{recovery/bird_C_bases-evtides-drop10-vbirthhyp}{mask_ssim}{0.737}{0.001}{3}
\resultdef{recovery/bird_C_bases-evtides-drop10-vbirthhyp}{mid_lpips}{0.081}{0.001}{3}
\resultdef{recovery/bird_C_bases-evtides-drop10-vbirthhyp}{mid_mask_lpips}{0.186}{0.003}{3}
\resultdef{recovery/bird_C_bases-evtides-drop10-vbirthhyp}{mid_mask_psnr}{23.66}{0.03}{3}
\resultdef{recovery/bird_C_bases-evtides-drop10-vbirthhyp}{mid_mask_ssim}{0.718}{0.002}{3}
\resultdef{recovery/bird_C_bases-evtides-drop10-vbirthhyp}{mid_psnr}{30.43}{0.06}{3}
\resultdef{recovery/bird_C_bases-evtides-drop10-vbirthhyp}{mid_ssim}{0.888}{0.001}{3}
\resultdef{recovery/bird_C_bases-evtides-drop10-vbirthhyp}{n_dynamic}{43038}{6132}{3}
\resultdef{recovery/bird_C_bases-evtides-drop10-vbirthhyp}{n_static}{73013}{5837}{3}
\resultdef{recovery/bird_C_bases-evtides-drop10-vbirthhyp}{psnr}{31.44}{0.07}{3}
\resultdef{recovery/bird_C_bases-evtides-drop10-vbirthhyp}{ssim}{0.892}{0.000}{3}
\resultdef{recovery/bird_C_bases-evtides-drop10-vbirthhyp}{tides_auc_g2s}{0.580}{0.004}{3}
\resultdef{recovery/bird_C_bases-evtides-drop10-vbirthhyp}{tides_auc_s2g}{0.912}{0.009}{3}
\resultdef{recovery/bird_C_bases-evtides-drop10-vbirthhyp}{tides_f1}{0.614}{0.009}{3}
\resultdef{recovery/bird_C_bases-evtides-drop10-vbirthhyp}{tides_f1_off}{0.605}{0.012}{3}
\resultdef{recovery/bird_C_bases-evtides-drop10-vbirthhyp}{tides_f1_on}{0.624}{0.007}{3}
\resultdef{recovery/bird_C_bases-evtides-drop10-vbirthhyp}{tides_lnn}{0.339}{0.008}{3}
\resultdef{recovery/bird_C_bases-evtides-drop10-vbirthhyp}{tides_ratio}{0.53}{0.01}{3}
\resultdef{recovery/bird_C_bases-evtides-drop10-vbirthhyp}{train_minutes}{43}{0}{3}
\resultdef{recovery/bird_C_bases-evtides-drop10-vbirthhypw}{fwl}{1.028}{0.014}{3}
\resultdef{recovery/bird_C_bases-evtides-drop10-vbirthhypw}{fwl_obj}{1.057}{0.016}{3}
\resultdef{recovery/bird_C_bases-evtides-drop10-vbirthhypw}{iter_ms_p50}{95}{1}{3}
\resultdef{recovery/bird_C_bases-evtides-drop10-vbirthhypw}{iter_ms_p95}{114}{2}{3}
\resultdef{recovery/bird_C_bases-evtides-drop10-vbirthhypw}{lpips}{0.072}{0.002}{3}
\resultdef{recovery/bird_C_bases-evtides-drop10-vbirthhypw}{mask_lpips}{0.155}{0.004}{3}
\resultdef{recovery/bird_C_bases-evtides-drop10-vbirthhypw}{mask_psnr}{25.11}{0.12}{3}
\resultdef{recovery/bird_C_bases-evtides-drop10-vbirthhypw}{mask_ssim}{0.738}{0.001}{3}
\resultdef{recovery/bird_C_bases-evtides-drop10-vbirthhypw}{mid_lpips}{0.081}{0.002}{3}
\resultdef{recovery/bird_C_bases-evtides-drop10-vbirthhypw}{mid_mask_lpips}{0.182}{0.004}{3}
\resultdef{recovery/bird_C_bases-evtides-drop10-vbirthhypw}{mid_mask_psnr}{23.75}{0.16}{3}
\resultdef{recovery/bird_C_bases-evtides-drop10-vbirthhypw}{mid_mask_ssim}{0.719}{0.002}{3}
\resultdef{recovery/bird_C_bases-evtides-drop10-vbirthhypw}{mid_psnr}{30.46}{0.15}{3}
\resultdef{recovery/bird_C_bases-evtides-drop10-vbirthhypw}{mid_ssim}{0.888}{0.001}{3}
\resultdef{recovery/bird_C_bases-evtides-drop10-vbirthhypw}{n_dynamic}{32944}{3175}{3}
\resultdef{recovery/bird_C_bases-evtides-drop10-vbirthhypw}{n_static}{77564}{9118}{3}
\resultdef{recovery/bird_C_bases-evtides-drop10-vbirthhypw}{psnr}{31.49}{0.13}{3}
\resultdef{recovery/bird_C_bases-evtides-drop10-vbirthhypw}{ssim}{0.892}{0.001}{3}
\resultdef{recovery/bird_C_bases-evtides-drop10-vbirthhypw}{train_minutes}{43}{0}{3}
\resultdef{recovery/bird_C_bases-evtides-drop10-vbirthlate}{fwl}{1.031}{0.004}{3}
\resultdef{recovery/bird_C_bases-evtides-drop10-vbirthlate}{fwl_obj}{1.064}{0.009}{3}
\resultdef{recovery/bird_C_bases-evtides-drop10-vbirthlate}{iter_ms_p50}{96}{0}{3}
\resultdef{recovery/bird_C_bases-evtides-drop10-vbirthlate}{iter_ms_p95}{115}{1}{3}
\resultdef{recovery/bird_C_bases-evtides-drop10-vbirthlate}{lpips}{0.073}{0.001}{3}
\resultdef{recovery/bird_C_bases-evtides-drop10-vbirthlate}{mask_lpips}{0.158}{0.004}{3}
\resultdef{recovery/bird_C_bases-evtides-drop10-vbirthlate}{mask_psnr}{25.07}{0.11}{3}
\resultdef{recovery/bird_C_bases-evtides-drop10-vbirthlate}{mask_ssim}{0.738}{0.001}{3}
\resultdef{recovery/bird_C_bases-evtides-drop10-vbirthlate}{mid_lpips}{0.082}{0.001}{3}
\resultdef{recovery/bird_C_bases-evtides-drop10-vbirthlate}{mid_mask_lpips}{0.185}{0.001}{3}
\resultdef{recovery/bird_C_bases-evtides-drop10-vbirthlate}{mid_mask_psnr}{23.73}{0.05}{3}
\resultdef{recovery/bird_C_bases-evtides-drop10-vbirthlate}{mid_mask_ssim}{0.720}{0.001}{3}
\resultdef{recovery/bird_C_bases-evtides-drop10-vbirthlate}{mid_psnr}{30.50}{0.03}{3}
\resultdef{recovery/bird_C_bases-evtides-drop10-vbirthlate}{mid_ssim}{0.888}{0.000}{3}
\resultdef{recovery/bird_C_bases-evtides-drop10-vbirthlate}{n_dynamic}{38796}{3787}{3}
\resultdef{recovery/bird_C_bases-evtides-drop10-vbirthlate}{n_static}{78984}{15488}{3}
\resultdef{recovery/bird_C_bases-evtides-drop10-vbirthlate}{psnr}{31.51}{0.04}{3}
\resultdef{recovery/bird_C_bases-evtides-drop10-vbirthlate}{ssim}{0.892}{0.000}{3}
\resultdef{recovery/bird_C_bases-evtides-drop10-vbirthlate}{train_minutes}{43}{0}{3}
\resultdef{recovery/bird_C_bases-evtides-drop10-vbirthlib}{fwl}{1.026}{0.005}{3}
\resultdef{recovery/bird_C_bases-evtides-drop10-vbirthlib}{fwl_obj}{1.053}{0.009}{3}
\resultdef{recovery/bird_C_bases-evtides-drop10-vbirthlib}{iter_ms_p50}{98}{2}{3}
\resultdef{recovery/bird_C_bases-evtides-drop10-vbirthlib}{iter_ms_p95}{116}{3}{3}
\resultdef{recovery/bird_C_bases-evtides-drop10-vbirthlib}{lpips}{0.071}{0.001}{3}
\resultdef{recovery/bird_C_bases-evtides-drop10-vbirthlib}{mask_lpips}{0.154}{0.002}{3}
\resultdef{recovery/bird_C_bases-evtides-drop10-vbirthlib}{mask_psnr}{25.14}{0.06}{3}
\resultdef{recovery/bird_C_bases-evtides-drop10-vbirthlib}{mask_ssim}{0.739}{0.000}{3}
\resultdef{recovery/bird_C_bases-evtides-drop10-vbirthlib}{mid_lpips}{0.080}{0.001}{3}
\resultdef{recovery/bird_C_bases-evtides-drop10-vbirthlib}{mid_mask_lpips}{0.183}{0.003}{3}
\resultdef{recovery/bird_C_bases-evtides-drop10-vbirthlib}{mid_mask_psnr}{23.75}{0.06}{3}
\resultdef{recovery/bird_C_bases-evtides-drop10-vbirthlib}{mid_mask_ssim}{0.720}{0.001}{3}
\resultdef{recovery/bird_C_bases-evtides-drop10-vbirthlib}{mid_psnr}{30.51}{0.06}{3}
\resultdef{recovery/bird_C_bases-evtides-drop10-vbirthlib}{mid_ssim}{0.889}{0.001}{3}
\resultdef{recovery/bird_C_bases-evtides-drop10-vbirthlib}{n_dynamic}{34905}{3521}{3}
\resultdef{recovery/bird_C_bases-evtides-drop10-vbirthlib}{n_static}{77880}{7178}{3}
\resultdef{recovery/bird_C_bases-evtides-drop10-vbirthlib}{psnr}{31.54}{0.05}{3}
\resultdef{recovery/bird_C_bases-evtides-drop10-vbirthlib}{ssim}{0.893}{0.001}{3}
\resultdef{recovery/bird_C_bases-evtides-drop10-vbirthlib}{tides_auc_g2s}{0.578}{0.002}{3}
\resultdef{recovery/bird_C_bases-evtides-drop10-vbirthlib}{tides_auc_s2g}{0.911}{0.003}{3}
\resultdef{recovery/bird_C_bases-evtides-drop10-vbirthlib}{tides_f1}{0.613}{0.007}{3}
\resultdef{recovery/bird_C_bases-evtides-drop10-vbirthlib}{tides_f1_off}{0.603}{0.006}{3}
\resultdef{recovery/bird_C_bases-evtides-drop10-vbirthlib}{tides_f1_on}{0.623}{0.009}{3}
\resultdef{recovery/bird_C_bases-evtides-drop10-vbirthlib}{tides_lnn}{0.339}{0.003}{3}
\resultdef{recovery/bird_C_bases-evtides-drop10-vbirthlib}{tides_ratio}{0.53}{0.05}{3}
\resultdef{recovery/bird_C_bases-evtides-drop10-vbirthlib}{train_minutes}{44}{1}{3}
\resultdef{recovery/bird_C_bases-evtides-drop10-vbirthlibacc}{fwl}{1.023}{0.004}{3}
\resultdef{recovery/bird_C_bases-evtides-drop10-vbirthlibacc}{fwl_obj}{1.050}{0.005}{3}
\resultdef{recovery/bird_C_bases-evtides-drop10-vbirthlibacc}{iter_ms_p50}{96}{2}{3}
\resultdef{recovery/bird_C_bases-evtides-drop10-vbirthlibacc}{iter_ms_p95}{114}{3}{3}
\resultdef{recovery/bird_C_bases-evtides-drop10-vbirthlibacc}{lpips}{0.072}{0.000}{3}
\resultdef{recovery/bird_C_bases-evtides-drop10-vbirthlibacc}{mask_lpips}{0.154}{0.001}{3}
\resultdef{recovery/bird_C_bases-evtides-drop10-vbirthlibacc}{mask_psnr}{25.13}{0.02}{3}
\resultdef{recovery/bird_C_bases-evtides-drop10-vbirthlibacc}{mask_ssim}{0.738}{0.001}{3}
\resultdef{recovery/bird_C_bases-evtides-drop10-vbirthlibacc}{mid_lpips}{0.081}{0.001}{3}
\resultdef{recovery/bird_C_bases-evtides-drop10-vbirthlibacc}{mid_mask_lpips}{0.182}{0.004}{3}
\resultdef{recovery/bird_C_bases-evtides-drop10-vbirthlibacc}{mid_mask_psnr}{23.77}{0.06}{3}
\resultdef{recovery/bird_C_bases-evtides-drop10-vbirthlibacc}{mid_mask_ssim}{0.720}{0.002}{3}
\resultdef{recovery/bird_C_bases-evtides-drop10-vbirthlibacc}{mid_psnr}{30.41}{0.12}{3}
\resultdef{recovery/bird_C_bases-evtides-drop10-vbirthlibacc}{mid_ssim}{0.888}{0.001}{3}
\resultdef{recovery/bird_C_bases-evtides-drop10-vbirthlibacc}{n_dynamic}{38426}{5245}{3}
\resultdef{recovery/bird_C_bases-evtides-drop10-vbirthlibacc}{n_static}{68837}{6890}{3}
\resultdef{recovery/bird_C_bases-evtides-drop10-vbirthlibacc}{psnr}{31.45}{0.07}{3}
\resultdef{recovery/bird_C_bases-evtides-drop10-vbirthlibacc}{ssim}{0.892}{0.001}{3}
\resultdef{recovery/bird_C_bases-evtides-drop10-vbirthlibacc}{train_minutes}{43}{1}{3}
\resultdef{recovery/bird_C_bases-evtides-drop10-vbirthlibhf}{fwl}{1.026}{0.010}{3}
\resultdef{recovery/bird_C_bases-evtides-drop10-vbirthlibhf}{fwl_obj}{1.058}{0.016}{3}
\resultdef{recovery/bird_C_bases-evtides-drop10-vbirthlibhf}{iter_ms_p50}{94}{2}{3}
\resultdef{recovery/bird_C_bases-evtides-drop10-vbirthlibhf}{iter_ms_p95}{112}{3}{3}
\resultdef{recovery/bird_C_bases-evtides-drop10-vbirthlibhf}{lpips}{0.071}{0.002}{3}
\resultdef{recovery/bird_C_bases-evtides-drop10-vbirthlibhf}{mask_lpips}{0.153}{0.004}{3}
\resultdef{recovery/bird_C_bases-evtides-drop10-vbirthlibhf}{mask_psnr}{25.13}{0.15}{3}
\resultdef{recovery/bird_C_bases-evtides-drop10-vbirthlibhf}{mask_ssim}{0.738}{0.002}{3}
\resultdef{recovery/bird_C_bases-evtides-drop10-vbirthlibhf}{mid_lpips}{0.080}{0.001}{3}
\resultdef{recovery/bird_C_bases-evtides-drop10-vbirthlibhf}{mid_mask_lpips}{0.182}{0.004}{3}
\resultdef{recovery/bird_C_bases-evtides-drop10-vbirthlibhf}{mid_mask_psnr}{23.72}{0.15}{3}
\resultdef{recovery/bird_C_bases-evtides-drop10-vbirthlibhf}{mid_mask_ssim}{0.719}{0.002}{3}
\resultdef{recovery/bird_C_bases-evtides-drop10-vbirthlibhf}{mid_psnr}{30.48}{0.13}{3}
\resultdef{recovery/bird_C_bases-evtides-drop10-vbirthlibhf}{mid_ssim}{0.888}{0.001}{3}
\resultdef{recovery/bird_C_bases-evtides-drop10-vbirthlibhf}{n_dynamic}{34770}{820}{3}
\resultdef{recovery/bird_C_bases-evtides-drop10-vbirthlibhf}{n_static}{70614}{11905}{3}
\resultdef{recovery/bird_C_bases-evtides-drop10-vbirthlibhf}{psnr}{31.54}{0.15}{3}
\resultdef{recovery/bird_C_bases-evtides-drop10-vbirthlibhf}{ssim}{0.893}{0.000}{3}
\resultdef{recovery/bird_C_bases-evtides-drop10-vbirthlibhf}{train_minutes}{42}{1}{3}
\resultdef{recovery/bird_C_bases-evtides-drop10-vbirthlibsg}{fwl}{1.024}{0.004}{3}
\resultdef{recovery/bird_C_bases-evtides-drop10-vbirthlibsg}{fwl_obj}{1.056}{0.012}{3}
\resultdef{recovery/bird_C_bases-evtides-drop10-vbirthlibsg}{iter_ms_p50}{96}{0}{3}
\resultdef{recovery/bird_C_bases-evtides-drop10-vbirthlibsg}{iter_ms_p95}{115}{1}{3}
\resultdef{recovery/bird_C_bases-evtides-drop10-vbirthlibsg}{lpips}{0.072}{0.002}{3}
\resultdef{recovery/bird_C_bases-evtides-drop10-vbirthlibsg}{mask_lpips}{0.155}{0.005}{3}
\resultdef{recovery/bird_C_bases-evtides-drop10-vbirthlibsg}{mask_psnr}{25.06}{0.14}{3}
\resultdef{recovery/bird_C_bases-evtides-drop10-vbirthlibsg}{mask_ssim}{0.738}{0.002}{3}
\resultdef{recovery/bird_C_bases-evtides-drop10-vbirthlibsg}{mid_lpips}{0.081}{0.003}{3}
\resultdef{recovery/bird_C_bases-evtides-drop10-vbirthlibsg}{mid_mask_lpips}{0.182}{0.007}{3}
\resultdef{recovery/bird_C_bases-evtides-drop10-vbirthlibsg}{mid_mask_psnr}{23.73}{0.17}{3}
\resultdef{recovery/bird_C_bases-evtides-drop10-vbirthlibsg}{mid_mask_ssim}{0.719}{0.002}{3}
\resultdef{recovery/bird_C_bases-evtides-drop10-vbirthlibsg}{mid_psnr}{30.45}{0.13}{3}
\resultdef{recovery/bird_C_bases-evtides-drop10-vbirthlibsg}{mid_ssim}{0.888}{0.001}{3}
\resultdef{recovery/bird_C_bases-evtides-drop10-vbirthlibsg}{n_dynamic}{34681}{2336}{3}
\resultdef{recovery/bird_C_bases-evtides-drop10-vbirthlibsg}{n_static}{75630}{8285}{3}
\resultdef{recovery/bird_C_bases-evtides-drop10-vbirthlibsg}{psnr}{31.44}{0.10}{3}
\resultdef{recovery/bird_C_bases-evtides-drop10-vbirthlibsg}{ssim}{0.892}{0.000}{3}
\resultdef{recovery/bird_C_bases-evtides-drop10-vbirthlibsg}{train_minutes}{43}{0}{3}
\resultdef{recovery/bird_C_bases-evtides-drop10-vmft}{iter_ms_p50}{114}{2}{3}
\resultdef{recovery/bird_C_bases-evtides-drop10-vmft}{iter_ms_p95}{135}{2}{3}
\resultdef{recovery/bird_C_bases-evtides-drop10-vmft}{lpips}{0.079}{0.003}{3}
\resultdef{recovery/bird_C_bases-evtides-drop10-vmft}{mask_lpips}{0.179}{0.006}{3}
\resultdef{recovery/bird_C_bases-evtides-drop10-vmft}{mask_psnr}{24.37}{0.15}{3}
\resultdef{recovery/bird_C_bases-evtides-drop10-vmft}{mask_ssim}{0.730}{0.001}{3}
\resultdef{recovery/bird_C_bases-evtides-drop10-vmft}{mid_lpips}{0.086}{0.002}{3}
\resultdef{recovery/bird_C_bases-evtides-drop10-vmft}{mid_mask_lpips}{0.200}{0.005}{3}
\resultdef{recovery/bird_C_bases-evtides-drop10-vmft}{mid_mask_psnr}{23.40}{0.05}{3}
\resultdef{recovery/bird_C_bases-evtides-drop10-vmft}{mid_mask_ssim}{0.716}{0.001}{3}
\resultdef{recovery/bird_C_bases-evtides-drop10-vmft}{mid_psnr}{30.16}{0.10}{3}
\resultdef{recovery/bird_C_bases-evtides-drop10-vmft}{mid_ssim}{0.887}{0.000}{3}
\resultdef{recovery/bird_C_bases-evtides-drop10-vmft}{n_dynamic}{36480}{2857}{3}
\resultdef{recovery/bird_C_bases-evtides-drop10-vmft}{n_static}{114572}{29083}{3}
\resultdef{recovery/bird_C_bases-evtides-drop10-vmft}{psnr}{30.94}{0.22}{3}
\resultdef{recovery/bird_C_bases-evtides-drop10-vmft}{ssim}{0.890}{0.001}{3}
\resultdef{recovery/bird_C_bases-evtides-drop10-vmft}{train_minutes}{51}{1}{3}
\resultdef{recovery/bird_C_bases-evtides-drop10-vseed}{fwl}{1.021}{0.003}{3}
\resultdef{recovery/bird_C_bases-evtides-drop10-vseed}{fwl_obj}{1.041}{0.010}{3}
\resultdef{recovery/bird_C_bases-evtides-drop10-vseed}{iter_ms_p50}{88}{1}{3}
\resultdef{recovery/bird_C_bases-evtides-drop10-vseed}{iter_ms_p95}{107}{2}{3}
\resultdef{recovery/bird_C_bases-evtides-drop10-vseed}{lpips}{0.073}{0.002}{3}
\resultdef{recovery/bird_C_bases-evtides-drop10-vseed}{mask_lpips}{0.156}{0.005}{3}
\resultdef{recovery/bird_C_bases-evtides-drop10-vseed}{mask_psnr}{24.96}{0.10}{3}
\resultdef{recovery/bird_C_bases-evtides-drop10-vseed}{mask_ssim}{0.735}{0.001}{3}
\resultdef{recovery/bird_C_bases-evtides-drop10-vseed}{mid_lpips}{0.082}{0.003}{3}
\resultdef{recovery/bird_C_bases-evtides-drop10-vseed}{mid_mask_lpips}{0.184}{0.006}{3}
\resultdef{recovery/bird_C_bases-evtides-drop10-vseed}{mid_mask_psnr}{23.61}{0.16}{3}
\resultdef{recovery/bird_C_bases-evtides-drop10-vseed}{mid_mask_ssim}{0.716}{0.002}{3}
\resultdef{recovery/bird_C_bases-evtides-drop10-vseed}{mid_psnr}{30.26}{0.09}{3}
\resultdef{recovery/bird_C_bases-evtides-drop10-vseed}{mid_ssim}{0.886}{0.000}{3}
\resultdef{recovery/bird_C_bases-evtides-drop10-vseed}{n_dynamic}{35428}{791}{3}
\resultdef{recovery/bird_C_bases-evtides-drop10-vseed}{n_static}{71350}{10654}{3}
\resultdef{recovery/bird_C_bases-evtides-drop10-vseed}{psnr}{31.29}{0.08}{3}
\resultdef{recovery/bird_C_bases-evtides-drop10-vseed}{ssim}{0.890}{0.000}{3}
\resultdef{recovery/bird_C_bases-evtides-drop10-vseed}{tides_auc_g2s}{0.578}{0.006}{3}
\resultdef{recovery/bird_C_bases-evtides-drop10-vseed}{tides_auc_s2g}{0.911}{0.006}{3}
\resultdef{recovery/bird_C_bases-evtides-drop10-vseed}{tides_f1}{0.615}{0.007}{3}
\resultdef{recovery/bird_C_bases-evtides-drop10-vseed}{tides_f1_off}{0.603}{0.010}{3}
\resultdef{recovery/bird_C_bases-evtides-drop10-vseed}{tides_f1_on}{0.628}{0.005}{3}
\resultdef{recovery/bird_C_bases-evtides-drop10-vseed}{tides_lnn}{0.339}{0.007}{3}
\resultdef{recovery/bird_C_bases-evtides-drop10-vseed}{tides_ratio}{0.51}{0.03}{3}
\resultdef{recovery/bird_C_bases-evtides-drop10-vseed}{train_minutes}{40}{0}{3}
\resultdef{recovery/bird_C_bases-evtidescg-drop10}{iter_ms_p50}{89}{2}{3}
\resultdef{recovery/bird_C_bases-evtidescg-drop10}{iter_ms_p95}{104}{2}{3}
\resultdef{recovery/bird_C_bases-evtidescg-drop10}{lpips}{0.070}{0.001}{3}
\resultdef{recovery/bird_C_bases-evtidescg-drop10}{mask_lpips}{0.151}{0.002}{3}
\resultdef{recovery/bird_C_bases-evtidescg-drop10}{mask_psnr}{25.36}{0.07}{3}
\resultdef{recovery/bird_C_bases-evtidescg-drop10}{mask_ssim}{0.741}{0.000}{3}
\resultdef{recovery/bird_C_bases-evtidescg-drop10}{mid_lpips}{0.079}{0.001}{3}
\resultdef{recovery/bird_C_bases-evtidescg-drop10}{mid_mask_lpips}{0.179}{0.003}{3}
\resultdef{recovery/bird_C_bases-evtidescg-drop10}{mid_mask_psnr}{24.03}{0.10}{3}
\resultdef{recovery/bird_C_bases-evtidescg-drop10}{mid_mask_ssim}{0.723}{0.001}{3}
\resultdef{recovery/bird_C_bases-evtidescg-drop10}{mid_psnr}{30.89}{0.05}{3}
\resultdef{recovery/bird_C_bases-evtidescg-drop10}{mid_ssim}{0.891}{0.000}{3}
\resultdef{recovery/bird_C_bases-evtidescg-drop10}{n_dynamic}{28484}{4754}{3}
\resultdef{recovery/bird_C_bases-evtidescg-drop10}{n_static}{76995}{4355}{3}
\resultdef{recovery/bird_C_bases-evtidescg-drop10}{psnr}{31.90}{0.07}{3}
\resultdef{recovery/bird_C_bases-evtidescg-drop10}{ssim}{0.895}{0.000}{3}
\resultdef{recovery/bird_C_bases-evtidescg-drop10}{train_minutes}{40}{1}{3}
\resultdef{recovery/bird_C_bases-evtidescg-drop10-vbirthlibacc}{iter_ms_p50}{92}{2}{3}
\resultdef{recovery/bird_C_bases-evtidescg-drop10-vbirthlibacc}{iter_ms_p95}{106}{2}{3}
\resultdef{recovery/bird_C_bases-evtidescg-drop10-vbirthlibacc}{lpips}{0.068}{0.002}{3}
\resultdef{recovery/bird_C_bases-evtidescg-drop10-vbirthlibacc}{mask_lpips}{0.147}{0.003}{3}
\resultdef{recovery/bird_C_bases-evtidescg-drop10-vbirthlibacc}{mask_psnr}{25.37}{0.11}{3}
\resultdef{recovery/bird_C_bases-evtidescg-drop10-vbirthlibacc}{mask_ssim}{0.742}{0.002}{3}
\resultdef{recovery/bird_C_bases-evtidescg-drop10-vbirthlibacc}{mid_lpips}{0.076}{0.002}{3}
\resultdef{recovery/bird_C_bases-evtidescg-drop10-vbirthlibacc}{mid_mask_lpips}{0.174}{0.002}{3}
\resultdef{recovery/bird_C_bases-evtidescg-drop10-vbirthlibacc}{mid_mask_psnr}{24.06}{0.02}{3}
\resultdef{recovery/bird_C_bases-evtidescg-drop10-vbirthlibacc}{mid_mask_ssim}{0.724}{0.001}{3}
\resultdef{recovery/bird_C_bases-evtidescg-drop10-vbirthlibacc}{mid_psnr}{30.92}{0.06}{3}
\resultdef{recovery/bird_C_bases-evtidescg-drop10-vbirthlibacc}{mid_ssim}{0.891}{0.001}{3}
\resultdef{recovery/bird_C_bases-evtidescg-drop10-vbirthlibacc}{n_dynamic}{40614}{5311}{3}
\resultdef{recovery/bird_C_bases-evtidescg-drop10-vbirthlibacc}{n_static}{69594}{15558}{3}
\resultdef{recovery/bird_C_bases-evtidescg-drop10-vbirthlibacc}{psnr}{31.94}{0.11}{3}
\resultdef{recovery/bird_C_bases-evtidescg-drop10-vbirthlibacc}{ssim}{0.895}{0.001}{3}
\resultdef{recovery/bird_C_bases-evtidescg-drop10-vbirthlibacc}{train_minutes}{41}{1}{3}
\resultdef{recovery/bird_C_bases-rgb}{iter_ms_p50}{19}{4}{3}
\resultdef{recovery/bird_C_bases-rgb}{iter_ms_p95}{22}{5}{3}
\resultdef{recovery/bird_C_bases-rgb}{lpips}{0.098}{0.006}{3}
\resultdef{recovery/bird_C_bases-rgb}{mask_lpips}{0.210}{0.006}{3}
\resultdef{recovery/bird_C_bases-rgb}{mask_psnr}{20.95}{0.16}{3}
\resultdef{recovery/bird_C_bases-rgb}{mask_ssim}{0.673}{0.001}{3}
\resultdef{recovery/bird_C_bases-rgb}{mid_lpips}{0.121}{0.007}{3}
\resultdef{recovery/bird_C_bases-rgb}{mid_mask_lpips}{0.258}{0.006}{3}
\resultdef{recovery/bird_C_bases-rgb}{mid_mask_psnr}{19.50}{0.23}{3}
\resultdef{recovery/bird_C_bases-rgb}{mid_mask_ssim}{0.655}{0.001}{3}
\resultdef{recovery/bird_C_bases-rgb}{mid_psnr}{25.48}{0.53}{3}
\resultdef{recovery/bird_C_bases-rgb}{mid_ssim}{0.869}{0.004}{3}
\resultdef{recovery/bird_C_bases-rgb}{n_dynamic}{36141}{10068}{3}
\resultdef{recovery/bird_C_bases-rgb}{n_static}{96390}{33189}{3}
\resultdef{recovery/bird_C_bases-rgb}{psnr}{27.11}{0.50}{3}
\resultdef{recovery/bird_C_bases-rgb}{ssim}{0.878}{0.003}{3}
\resultdef{recovery/bird_C_bases-rgb}{train_minutes}{10}{2}{3}
\resultdef{recovery/bird_C_bases-rgb-vbirth}{iter_ms_p50}{19}{4}{3}
\resultdef{recovery/bird_C_bases-rgb-vbirth}{iter_ms_p95}{22}{4}{3}
\resultdef{recovery/bird_C_bases-rgb-vbirth}{lpips}{0.096}{0.003}{3}
\resultdef{recovery/bird_C_bases-rgb-vbirth}{mask_lpips}{0.203}{0.005}{3}
\resultdef{recovery/bird_C_bases-rgb-vbirth}{mask_psnr}{21.07}{0.22}{3}
\resultdef{recovery/bird_C_bases-rgb-vbirth}{mask_ssim}{0.673}{0.002}{3}
\resultdef{recovery/bird_C_bases-rgb-vbirth}{mid_lpips}{0.119}{0.004}{3}
\resultdef{recovery/bird_C_bases-rgb-vbirth}{mid_mask_lpips}{0.250}{0.006}{3}
\resultdef{recovery/bird_C_bases-rgb-vbirth}{mid_mask_psnr}{19.68}{0.16}{3}
\resultdef{recovery/bird_C_bases-rgb-vbirth}{mid_mask_ssim}{0.653}{0.001}{3}
\resultdef{recovery/bird_C_bases-rgb-vbirth}{mid_psnr}{25.92}{0.46}{3}
\resultdef{recovery/bird_C_bases-rgb-vbirth}{mid_ssim}{0.871}{0.002}{3}
\resultdef{recovery/bird_C_bases-rgb-vbirth}{n_dynamic}{42985}{11814}{3}
\resultdef{recovery/bird_C_bases-rgb-vbirth}{n_static}{86772}{8994}{3}
\resultdef{recovery/bird_C_bases-rgb-vbirth}{psnr}{27.47}{0.38}{3}
\resultdef{recovery/bird_C_bases-rgb-vbirth}{ssim}{0.880}{0.001}{3}
\resultdef{recovery/bird_C_bases-rgb-vbirth}{train_minutes}{10}{2}{3}
\resultdef{recovery/bird_C_bases-rgb-vbirthhyp}{iter_ms_p50}{22}{0}{3}
\resultdef{recovery/bird_C_bases-rgb-vbirthhyp}{iter_ms_p95}{26}{1}{3}
\resultdef{recovery/bird_C_bases-rgb-vbirthhyp}{lpips}{0.094}{0.001}{3}
\resultdef{recovery/bird_C_bases-rgb-vbirthhyp}{mask_lpips}{0.203}{0.002}{3}
\resultdef{recovery/bird_C_bases-rgb-vbirthhyp}{mask_psnr}{21.07}{0.18}{3}
\resultdef{recovery/bird_C_bases-rgb-vbirthhyp}{mask_ssim}{0.674}{0.002}{3}
\resultdef{recovery/bird_C_bases-rgb-vbirthhyp}{mid_lpips}{0.116}{0.002}{3}
\resultdef{recovery/bird_C_bases-rgb-vbirthhyp}{mid_mask_lpips}{0.251}{0.003}{3}
\resultdef{recovery/bird_C_bases-rgb-vbirthhyp}{mid_mask_psnr}{19.60}{0.22}{3}
\resultdef{recovery/bird_C_bases-rgb-vbirthhyp}{mid_mask_ssim}{0.655}{0.003}{3}
\resultdef{recovery/bird_C_bases-rgb-vbirthhyp}{mid_psnr}{25.97}{0.18}{3}
\resultdef{recovery/bird_C_bases-rgb-vbirthhyp}{mid_ssim}{0.872}{0.001}{3}
\resultdef{recovery/bird_C_bases-rgb-vbirthhyp}{n_dynamic}{32407}{4338}{3}
\resultdef{recovery/bird_C_bases-rgb-vbirthhyp}{n_static}{85760}{23525}{3}
\resultdef{recovery/bird_C_bases-rgb-vbirthhyp}{psnr}{27.58}{0.11}{3}
\resultdef{recovery/bird_C_bases-rgb-vbirthhyp}{ssim}{0.881}{0.001}{3}
\resultdef{recovery/bird_C_bases-rgb-vbirthhyp}{train_minutes}{11}{0}{3}
\resultdef{recovery/bird_C_bases-rgb-vbirthlate}{iter_ms_p50}{22}{1}{3}
\resultdef{recovery/bird_C_bases-rgb-vbirthlate}{iter_ms_p95}{25}{0}{3}
\resultdef{recovery/bird_C_bases-rgb-vbirthlate}{lpips}{0.096}{0.002}{3}
\resultdef{recovery/bird_C_bases-rgb-vbirthlate}{mask_lpips}{0.201}{0.002}{3}
\resultdef{recovery/bird_C_bases-rgb-vbirthlate}{mask_psnr}{21.12}{0.08}{3}
\resultdef{recovery/bird_C_bases-rgb-vbirthlate}{mask_ssim}{0.674}{0.002}{3}
\resultdef{recovery/bird_C_bases-rgb-vbirthlate}{mid_lpips}{0.119}{0.003}{3}
\resultdef{recovery/bird_C_bases-rgb-vbirthlate}{mid_mask_lpips}{0.245}{0.002}{3}
\resultdef{recovery/bird_C_bases-rgb-vbirthlate}{mid_mask_psnr}{19.65}{0.09}{3}
\resultdef{recovery/bird_C_bases-rgb-vbirthlate}{mid_mask_ssim}{0.656}{0.002}{3}
\resultdef{recovery/bird_C_bases-rgb-vbirthlate}{mid_psnr}{25.83}{0.20}{3}
\resultdef{recovery/bird_C_bases-rgb-vbirthlate}{mid_ssim}{0.870}{0.002}{3}
\resultdef{recovery/bird_C_bases-rgb-vbirthlate}{n_dynamic}{38856}{8347}{3}
\resultdef{recovery/bird_C_bases-rgb-vbirthlate}{n_static}{93655}{1954}{3}
\resultdef{recovery/bird_C_bases-rgb-vbirthlate}{psnr}{27.53}{0.22}{3}
\resultdef{recovery/bird_C_bases-rgb-vbirthlate}{ssim}{0.879}{0.001}{3}
\resultdef{recovery/bird_C_bases-rgb-vbirthlate}{train_minutes}{11}{0}{3}
\resultdef{recovery/bird_C_bases-rgb-vbirthlib}{iter_ms_p50}{22}{0}{3}
\resultdef{recovery/bird_C_bases-rgb-vbirthlib}{iter_ms_p95}{26}{1}{3}
\resultdef{recovery/bird_C_bases-rgb-vbirthlib}{lpips}{0.092}{0.005}{3}
\resultdef{recovery/bird_C_bases-rgb-vbirthlib}{mask_lpips}{0.197}{0.008}{3}
\resultdef{recovery/bird_C_bases-rgb-vbirthlib}{mask_psnr}{21.30}{0.19}{3}
\resultdef{recovery/bird_C_bases-rgb-vbirthlib}{mask_ssim}{0.678}{0.001}{3}
\resultdef{recovery/bird_C_bases-rgb-vbirthlib}{mid_lpips}{0.115}{0.006}{3}
\resultdef{recovery/bird_C_bases-rgb-vbirthlib}{mid_mask_lpips}{0.245}{0.005}{3}
\resultdef{recovery/bird_C_bases-rgb-vbirthlib}{mid_mask_psnr}{19.83}{0.20}{3}
\resultdef{recovery/bird_C_bases-rgb-vbirthlib}{mid_mask_ssim}{0.658}{0.002}{3}
\resultdef{recovery/bird_C_bases-rgb-vbirthlib}{mid_psnr}{26.29}{0.52}{3}
\resultdef{recovery/bird_C_bases-rgb-vbirthlib}{mid_ssim}{0.872}{0.002}{3}
\resultdef{recovery/bird_C_bases-rgb-vbirthlib}{n_dynamic}{35957}{9952}{3}
\resultdef{recovery/bird_C_bases-rgb-vbirthlib}{n_static}{75331}{5890}{3}
\resultdef{recovery/bird_C_bases-rgb-vbirthlib}{psnr}{27.95}{0.48}{3}
\resultdef{recovery/bird_C_bases-rgb-vbirthlib}{ssim}{0.882}{0.002}{3}
\resultdef{recovery/bird_C_bases-rgb-vbirthlib}{train_minutes}{11}{0}{3}
\resultdef{recovery/bird_C_bases-rgb-vbirthlibacc}{iter_ms_p50}{22}{0}{3}
\resultdef{recovery/bird_C_bases-rgb-vbirthlibacc}{iter_ms_p95}{26}{1}{3}
\resultdef{recovery/bird_C_bases-rgb-vbirthlibacc}{lpips}{0.095}{0.005}{3}
\resultdef{recovery/bird_C_bases-rgb-vbirthlibacc}{mask_lpips}{0.199}{0.004}{3}
\resultdef{recovery/bird_C_bases-rgb-vbirthlibacc}{mask_psnr}{21.21}{0.12}{3}
\resultdef{recovery/bird_C_bases-rgb-vbirthlibacc}{mask_ssim}{0.675}{0.003}{3}
\resultdef{recovery/bird_C_bases-rgb-vbirthlibacc}{mid_lpips}{0.116}{0.004}{3}
\resultdef{recovery/bird_C_bases-rgb-vbirthlibacc}{mid_mask_lpips}{0.243}{0.006}{3}
\resultdef{recovery/bird_C_bases-rgb-vbirthlibacc}{mid_mask_psnr}{19.79}{0.11}{3}
\resultdef{recovery/bird_C_bases-rgb-vbirthlibacc}{mid_mask_ssim}{0.656}{0.003}{3}
\resultdef{recovery/bird_C_bases-rgb-vbirthlibacc}{mid_psnr}{26.14}{0.20}{3}
\resultdef{recovery/bird_C_bases-rgb-vbirthlibacc}{mid_ssim}{0.872}{0.002}{3}
\resultdef{recovery/bird_C_bases-rgb-vbirthlibacc}{n_dynamic}{29109}{4733}{3}
\resultdef{recovery/bird_C_bases-rgb-vbirthlibacc}{n_static}{112734}{30259}{3}
\resultdef{recovery/bird_C_bases-rgb-vbirthlibacc}{psnr}{27.65}{0.29}{3}
\resultdef{recovery/bird_C_bases-rgb-vbirthlibacc}{ssim}{0.880}{0.002}{3}
\resultdef{recovery/bird_C_bases-rgb-vbirthlibacc}{train_minutes}{11}{0}{3}
\resultdef{recovery/bird_C_bases-rgb-vseed}{iter_ms_p50}{17}{4}{3}
\resultdef{recovery/bird_C_bases-rgb-vseed}{iter_ms_p95}{20}{6}{3}
\resultdef{recovery/bird_C_bases-rgb-vseed}{lpips}{0.099}{0.005}{3}
\resultdef{recovery/bird_C_bases-rgb-vseed}{mask_lpips}{0.205}{0.005}{3}
\resultdef{recovery/bird_C_bases-rgb-vseed}{mask_psnr}{21.12}{0.24}{3}
\resultdef{recovery/bird_C_bases-rgb-vseed}{mask_ssim}{0.673}{0.002}{3}
\resultdef{recovery/bird_C_bases-rgb-vseed}{mid_lpips}{0.122}{0.006}{3}
\resultdef{recovery/bird_C_bases-rgb-vseed}{mid_mask_lpips}{0.250}{0.006}{3}
\resultdef{recovery/bird_C_bases-rgb-vseed}{mid_mask_psnr}{19.71}{0.22}{3}
\resultdef{recovery/bird_C_bases-rgb-vseed}{mid_mask_ssim}{0.655}{0.002}{3}
\resultdef{recovery/bird_C_bases-rgb-vseed}{mid_psnr}{25.65}{0.50}{3}
\resultdef{recovery/bird_C_bases-rgb-vseed}{mid_ssim}{0.868}{0.004}{3}
\resultdef{recovery/bird_C_bases-rgb-vseed}{n_dynamic}{37915}{4751}{3}
\resultdef{recovery/bird_C_bases-rgb-vseed}{n_static}{115349}{11026}{3}
\resultdef{recovery/bird_C_bases-rgb-vseed}{psnr}{27.27}{0.52}{3}
\resultdef{recovery/bird_C_bases-rgb-vseed}{ssim}{0.878}{0.003}{3}
\resultdef{recovery/bird_C_bases-rgb-vseed}{train_minutes}{8}{2}{3}
\resultdef{retime/bird_C_bases-evL1-cgrad-loc}{iter_ms_p50}{173}{}{1}
\resultdef{retime/bird_C_bases-evL1-cgrad-loc}{iter_ms_p95}{209}{}{1}
\resultdef{retime/bird_C_bases-evL1-cgrad-loc}{lpips}{0.062}{}{1}
\resultdef{retime/bird_C_bases-evL1-cgrad-loc}{mask_lpips}{0.131}{}{1}
\resultdef{retime/bird_C_bases-evL1-cgrad-loc}{mask_psnr}{26.53}{}{1}
\resultdef{retime/bird_C_bases-evL1-cgrad-loc}{mask_ssim}{0.753}{}{1}
\resultdef{retime/bird_C_bases-evL1-cgrad-loc}{mid_lpips}{0.070}{}{1}
\resultdef{retime/bird_C_bases-evL1-cgrad-loc}{mid_mask_lpips}{0.155}{}{1}
\resultdef{retime/bird_C_bases-evL1-cgrad-loc}{mid_mask_psnr}{25.41}{}{1}
\resultdef{retime/bird_C_bases-evL1-cgrad-loc}{mid_mask_ssim}{0.735}{}{1}
\resultdef{retime/bird_C_bases-evL1-cgrad-loc}{mid_psnr}{32.05}{}{1}
\resultdef{retime/bird_C_bases-evL1-cgrad-loc}{mid_ssim}{0.893}{}{1}
\resultdef{retime/bird_C_bases-evL1-cgrad-loc}{n_dynamic}{36439}{}{1}
\resultdef{retime/bird_C_bases-evL1-cgrad-loc}{n_static}{61831}{}{1}
\resultdef{retime/bird_C_bases-evL1-cgrad-loc}{psnr}{32.91}{}{1}
\resultdef{retime/bird_C_bases-evL1-cgrad-loc}{ssim}{0.897}{}{1}
\resultdef{retime/bird_C_bases-evL1-cgrad-loc}{train_minutes}{76}{}{1}
\resultdef{retime/bird_C_bases-evL1-cgrad-tl8ev-loc}{iter_ms_p50}{220}{}{1}
\resultdef{retime/bird_C_bases-evL1-cgrad-tl8ev-loc}{iter_ms_p95}{349}{}{1}
\resultdef{retime/bird_C_bases-evL1-cgrad-tl8ev-loc}{lpips}{0.056}{}{1}
\resultdef{retime/bird_C_bases-evL1-cgrad-tl8ev-loc}{mask_lpips}{0.114}{}{1}
\resultdef{retime/bird_C_bases-evL1-cgrad-tl8ev-loc}{mask_psnr}{27.10}{}{1}
\resultdef{retime/bird_C_bases-evL1-cgrad-tl8ev-loc}{mask_ssim}{0.765}{}{1}
\resultdef{retime/bird_C_bases-evL1-cgrad-tl8ev-loc}{mid_lpips}{0.063}{}{1}
\resultdef{retime/bird_C_bases-evL1-cgrad-tl8ev-loc}{mid_mask_lpips}{0.135}{}{1}
\resultdef{retime/bird_C_bases-evL1-cgrad-tl8ev-loc}{mid_mask_psnr}{25.85}{}{1}
\resultdef{retime/bird_C_bases-evL1-cgrad-tl8ev-loc}{mid_mask_ssim}{0.745}{}{1}
\resultdef{retime/bird_C_bases-evL1-cgrad-tl8ev-loc}{mid_psnr}{32.32}{}{1}
\resultdef{retime/bird_C_bases-evL1-cgrad-tl8ev-loc}{mid_ssim}{0.896}{}{1}
\resultdef{retime/bird_C_bases-evL1-cgrad-tl8ev-loc}{n_dynamic}{32136}{}{1}
\resultdef{retime/bird_C_bases-evL1-cgrad-tl8ev-loc}{n_static}{53212}{}{1}
\resultdef{retime/bird_C_bases-evL1-cgrad-tl8ev-loc}{psnr}{33.27}{}{1}
\resultdef{retime/bird_C_bases-evL1-cgrad-tl8ev-loc}{ssim}{0.900}{}{1}
\resultdef{retime/bird_C_bases-evL1-cgrad-tl8ev-loc}{train_minutes}{112}{}{1}
\resultdef{retime/bird_C_bases-evL1-cgrad-tl8res-loc}{iter_ms_p50}{409}{}{1}
\resultdef{retime/bird_C_bases-evL1-cgrad-tl8res-loc}{iter_ms_p95}{819}{}{1}
\resultdef{retime/bird_C_bases-evL1-cgrad-tl8res-loc}{lpips}{0.057}{}{1}
\resultdef{retime/bird_C_bases-evL1-cgrad-tl8res-loc}{mask_lpips}{0.116}{}{1}
\resultdef{retime/bird_C_bases-evL1-cgrad-tl8res-loc}{mask_psnr}{26.86}{}{1}
\resultdef{retime/bird_C_bases-evL1-cgrad-tl8res-loc}{mask_ssim}{0.757}{}{1}
\resultdef{retime/bird_C_bases-evL1-cgrad-tl8res-loc}{mid_lpips}{0.064}{}{1}
\resultdef{retime/bird_C_bases-evL1-cgrad-tl8res-loc}{mid_mask_lpips}{0.137}{}{1}
\resultdef{retime/bird_C_bases-evL1-cgrad-tl8res-loc}{mid_mask_psnr}{25.69}{}{1}
\resultdef{retime/bird_C_bases-evL1-cgrad-tl8res-loc}{mid_mask_ssim}{0.738}{}{1}
\resultdef{retime/bird_C_bases-evL1-cgrad-tl8res-loc}{mid_psnr}{32.21}{}{1}
\resultdef{retime/bird_C_bases-evL1-cgrad-tl8res-loc}{mid_ssim}{0.894}{}{1}
\resultdef{retime/bird_C_bases-evL1-cgrad-tl8res-loc}{n_dynamic}{95388}{}{1}
\resultdef{retime/bird_C_bases-evL1-cgrad-tl8res-loc}{n_static}{59448}{}{1}
\resultdef{retime/bird_C_bases-evL1-cgrad-tl8res-loc}{psnr}{33.10}{}{1}
\resultdef{retime/bird_C_bases-evL1-cgrad-tl8res-loc}{ssim}{0.898}{}{1}
\resultdef{retime/bird_C_bases-evL1-cgrad-tl8res-loc}{train_minutes}{210}{}{1}
\resultdef{retime/bird_C_bases-rgb-loc}{iter_ms_p50}{23}{}{1}
\resultdef{retime/bird_C_bases-rgb-loc}{iter_ms_p95}{53}{}{1}
\resultdef{retime/bird_C_bases-rgb-loc}{lpips}{0.105}{}{1}
\resultdef{retime/bird_C_bases-rgb-loc}{mask_lpips}{0.213}{}{1}
\resultdef{retime/bird_C_bases-rgb-loc}{mask_psnr}{20.95}{}{1}
\resultdef{retime/bird_C_bases-rgb-loc}{mask_ssim}{0.673}{}{1}
\resultdef{retime/bird_C_bases-rgb-loc}{mid_lpips}{0.128}{}{1}
\resultdef{retime/bird_C_bases-rgb-loc}{mid_mask_lpips}{0.257}{}{1}
\resultdef{retime/bird_C_bases-rgb-loc}{mid_mask_psnr}{19.78}{}{1}
\resultdef{retime/bird_C_bases-rgb-loc}{mid_mask_ssim}{0.658}{}{1}
\resultdef{retime/bird_C_bases-rgb-loc}{mid_psnr}{25.45}{}{1}
\resultdef{retime/bird_C_bases-rgb-loc}{mid_ssim}{0.866}{}{1}
\resultdef{retime/bird_C_bases-rgb-loc}{n_dynamic}{35672}{}{1}
\resultdef{retime/bird_C_bases-rgb-loc}{n_static}{115232}{}{1}
\resultdef{retime/bird_C_bases-rgb-loc}{psnr}{26.90}{}{1}
\resultdef{retime/bird_C_bases-rgb-loc}{ssim}{0.876}{}{1}
\resultdef{retime/bird_C_bases-rgb-loc}{train_minutes}{14}{}{1}
\resultdef{retime/bird_C_bases-rgb-tl8rand-loc}{iter_ms_p50}{30}{}{1}
\resultdef{retime/bird_C_bases-rgb-tl8rand-loc}{iter_ms_p95}{60}{}{1}
\resultdef{retime/bird_C_bases-rgb-tl8rand-loc}{lpips}{0.080}{}{1}
\resultdef{retime/bird_C_bases-rgb-tl8rand-loc}{mask_lpips}{0.182}{}{1}
\resultdef{retime/bird_C_bases-rgb-tl8rand-loc}{mask_psnr}{21.55}{}{1}
\resultdef{retime/bird_C_bases-rgb-tl8rand-loc}{mask_ssim}{0.681}{}{1}
\resultdef{retime/bird_C_bases-rgb-tl8rand-loc}{mid_lpips}{0.101}{}{1}
\resultdef{retime/bird_C_bases-rgb-tl8rand-loc}{mid_mask_lpips}{0.231}{}{1}
\resultdef{retime/bird_C_bases-rgb-tl8rand-loc}{mid_mask_psnr}{19.99}{}{1}
\resultdef{retime/bird_C_bases-rgb-tl8rand-loc}{mid_mask_ssim}{0.658}{}{1}
\resultdef{retime/bird_C_bases-rgb-tl8rand-loc}{mid_psnr}{26.96}{}{1}
\resultdef{retime/bird_C_bases-rgb-tl8rand-loc}{mid_ssim}{0.879}{}{1}
\resultdef{retime/bird_C_bases-rgb-tl8rand-loc}{n_dynamic}{35580}{}{1}
\resultdef{retime/bird_C_bases-rgb-tl8rand-loc}{n_static}{64508}{}{1}
\resultdef{retime/bird_C_bases-rgb-tl8rand-loc}{psnr}{28.75}{}{1}
\resultdef{retime/bird_C_bases-rgb-tl8rand-loc}{ssim}{0.887}{}{1}
\resultdef{retime/bird_C_bases-rgb-tl8rand-loc}{train_minutes}{16}{}{1}
\resultdef{rig/dt64b/4dgs}{cam_p1_psnr}{26.51}{}{1}
\resultdef{rig/dt64b/4dgs}{cam_p2_psnr}{29.31}{}{1}
\resultdef{rig/dt64b/4dgs}{cam_p3_psnr}{29.31}{}{1}
\resultdef{rig/dt64b/4dgs}{cam_p4_psnr}{28.96}{}{1}
\resultdef{rig/dt64b/4dgs}{lpips}{0.066}{}{1}
\resultdef{rig/dt64b/4dgs}{mask_lpips}{0.131}{}{1}
\resultdef{rig/dt64b/4dgs}{mask_psnr}{18.03}{}{1}
\resultdef{rig/dt64b/4dgs}{mask_ssim}{0.741}{}{1}
\resultdef{rig/dt64b/4dgs}{mid_lpips}{0.069}{}{1}
\resultdef{rig/dt64b/4dgs}{mid_mask_lpips}{0.147}{}{1}
\resultdef{rig/dt64b/4dgs}{mid_mask_psnr}{17.33}{}{1}
\resultdef{rig/dt64b/4dgs}{mid_mask_ssim}{0.728}{}{1}
\resultdef{rig/dt64b/4dgs}{mid_psnr}{27.96}{}{1}
\resultdef{rig/dt64b/4dgs}{mid_ssim}{0.939}{}{1}
\resultdef{rig/dt64b/4dgs}{psnr}{28.52}{}{1}
\resultdef{rig/dt64b/4dgs}{ssim}{0.940}{}{1}
\resultdef{rig/dt64b/4dgs}{train_minutes}{40}{}{1}
\resultdef{rig/dt64b/abl_RawSF}{cam_p1_psnr}{32.26}{}{1}
\resultdef{rig/dt64b/abl_RawSF}{cam_p2_psnr}{34.43}{}{1}
\resultdef{rig/dt64b/abl_RawSF}{cam_p3_psnr}{32.98}{}{1}
\resultdef{rig/dt64b/abl_RawSF}{cam_p4_psnr}{32.96}{}{1}
\resultdef{rig/dt64b/abl_RawSF}{iter_ms_p50}{35}{}{1}
\resultdef{rig/dt64b/abl_RawSF}{iter_ms_p95}{231}{}{1}
\resultdef{rig/dt64b/abl_RawSF}{lpips}{0.046}{}{1}
\resultdef{rig/dt64b/abl_RawSF}{mask_lpips}{0.072}{}{1}
\resultdef{rig/dt64b/abl_RawSF}{mask_psnr}{22.47}{}{1}
\resultdef{rig/dt64b/abl_RawSF}{mask_ssim}{0.841}{}{1}
\resultdef{rig/dt64b/abl_RawSF}{mid_lpips}{0.047}{}{1}
\resultdef{rig/dt64b/abl_RawSF}{mid_mask_lpips}{0.077}{}{1}
\resultdef{rig/dt64b/abl_RawSF}{mid_mask_psnr}{22.10}{}{1}
\resultdef{rig/dt64b/abl_RawSF}{mid_mask_ssim}{0.833}{}{1}
\resultdef{rig/dt64b/abl_RawSF}{mid_psnr}{32.88}{}{1}
\resultdef{rig/dt64b/abl_RawSF}{mid_ssim}{0.960}{}{1}
\resultdef{rig/dt64b/abl_RawSF}{n_dynamic}{11272}{}{1}
\resultdef{rig/dt64b/abl_RawSF}{n_static}{136579}{}{1}
\resultdef{rig/dt64b/abl_RawSF}{psnr}{33.16}{}{1}
\resultdef{rig/dt64b/abl_RawSF}{ssim}{0.961}{}{1}
\resultdef{rig/dt64b/abl_RawSF}{train_minutes}{47}{}{1}
\resultdef{rig/dt64b/abl_RawSL}{cam_p1_psnr}{32.10}{}{1}
\resultdef{rig/dt64b/abl_RawSL}{cam_p2_psnr}{34.07}{}{1}
\resultdef{rig/dt64b/abl_RawSL}{cam_p3_psnr}{32.61}{}{1}
\resultdef{rig/dt64b/abl_RawSL}{cam_p4_psnr}{33.74}{}{1}
\resultdef{rig/dt64b/abl_RawSL}{iter_ms_p50}{36}{}{1}
\resultdef{rig/dt64b/abl_RawSL}{iter_ms_p95}{618}{}{1}
\resultdef{rig/dt64b/abl_RawSL}{lpips}{0.046}{}{1}
\resultdef{rig/dt64b/abl_RawSL}{mask_lpips}{0.075}{}{1}
\resultdef{rig/dt64b/abl_RawSL}{mask_psnr}{22.49}{}{1}
\resultdef{rig/dt64b/abl_RawSL}{mask_ssim}{0.835}{}{1}
\resultdef{rig/dt64b/abl_RawSL}{mid_lpips}{0.047}{}{1}
\resultdef{rig/dt64b/abl_RawSL}{mid_mask_lpips}{0.082}{}{1}
\resultdef{rig/dt64b/abl_RawSL}{mid_mask_psnr}{22.00}{}{1}
\resultdef{rig/dt64b/abl_RawSL}{mid_mask_ssim}{0.825}{}{1}
\resultdef{rig/dt64b/abl_RawSL}{mid_psnr}{32.77}{}{1}
\resultdef{rig/dt64b/abl_RawSL}{mid_ssim}{0.960}{}{1}
\resultdef{rig/dt64b/abl_RawSL}{n_dynamic}{11887}{}{1}
\resultdef{rig/dt64b/abl_RawSL}{n_static}{132543}{}{1}
\resultdef{rig/dt64b/abl_RawSL}{psnr}{33.13}{}{1}
\resultdef{rig/dt64b/abl_RawSL}{ssim}{0.960}{}{1}
\resultdef{rig/dt64b/abl_RawSL}{train_minutes}{113}{}{1}
\resultdef{rig/dt64b/abl_SF}{cam_p1_psnr}{33.05}{}{1}
\resultdef{rig/dt64b/abl_SF}{cam_p2_psnr}{34.63}{}{1}
\resultdef{rig/dt64b/abl_SF}{cam_p3_psnr}{32.95}{}{1}
\resultdef{rig/dt64b/abl_SF}{cam_p4_psnr}{33.94}{}{1}
\resultdef{rig/dt64b/abl_SF}{iter_ms_p50}{35}{}{1}
\resultdef{rig/dt64b/abl_SF}{iter_ms_p95}{236}{}{1}
\resultdef{rig/dt64b/abl_SF}{lpips}{0.045}{}{1}
\resultdef{rig/dt64b/abl_SF}{mask_lpips}{0.073}{}{1}
\resultdef{rig/dt64b/abl_SF}{mask_psnr}{23.13}{}{1}
\resultdef{rig/dt64b/abl_SF}{mask_ssim}{0.845}{}{1}
\resultdef{rig/dt64b/abl_SF}{mid_lpips}{0.047}{}{1}
\resultdef{rig/dt64b/abl_SF}{mid_mask_lpips}{0.079}{}{1}
\resultdef{rig/dt64b/abl_SF}{mid_mask_psnr}{22.73}{}{1}
\resultdef{rig/dt64b/abl_SF}{mid_mask_ssim}{0.837}{}{1}
\resultdef{rig/dt64b/abl_SF}{mid_psnr}{33.37}{}{1}
\resultdef{rig/dt64b/abl_SF}{mid_ssim}{0.961}{}{1}
\resultdef{rig/dt64b/abl_SF}{n_dynamic}{11829}{}{1}
\resultdef{rig/dt64b/abl_SF}{n_static}{131491}{}{1}
\resultdef{rig/dt64b/abl_SF}{psnr}{33.65}{}{1}
\resultdef{rig/dt64b/abl_SF}{ssim}{0.961}{}{1}
\resultdef{rig/dt64b/abl_SF}{train_minutes}{48}{}{1}
\resultdef{rig/dt64b/abl_ctl}{cam_p1_psnr}{33.35}{}{1}
\resultdef{rig/dt64b/abl_ctl}{cam_p2_psnr}{34.73}{}{1}
\resultdef{rig/dt64b/abl_ctl}{cam_p3_psnr}{32.70}{}{1}
\resultdef{rig/dt64b/abl_ctl}{cam_p4_psnr}{33.94}{}{1}
\resultdef{rig/dt64b/abl_ctl}{iter_ms_p50}{32}{}{1}
\resultdef{rig/dt64b/abl_ctl}{iter_ms_p95}{508}{}{1}
\resultdef{rig/dt64b/abl_ctl}{lpips}{0.045}{}{1}
\resultdef{rig/dt64b/abl_ctl}{mask_lpips}{0.071}{}{1}
\resultdef{rig/dt64b/abl_ctl}{mask_psnr}{23.25}{}{1}
\resultdef{rig/dt64b/abl_ctl}{mask_ssim}{0.844}{}{1}
\resultdef{rig/dt64b/abl_ctl}{mid_lpips}{0.046}{}{1}
\resultdef{rig/dt64b/abl_ctl}{mid_mask_lpips}{0.077}{}{1}
\resultdef{rig/dt64b/abl_ctl}{mid_mask_psnr}{22.77}{}{1}
\resultdef{rig/dt64b/abl_ctl}{mid_mask_ssim}{0.836}{}{1}
\resultdef{rig/dt64b/abl_ctl}{mid_psnr}{33.35}{}{1}
\resultdef{rig/dt64b/abl_ctl}{mid_ssim}{0.961}{}{1}
\resultdef{rig/dt64b/abl_ctl}{n_dynamic}{12228}{}{1}
\resultdef{rig/dt64b/abl_ctl}{n_static}{134158}{}{1}
\resultdef{rig/dt64b/abl_ctl}{psnr}{33.68}{}{1}
\resultdef{rig/dt64b/abl_ctl}{ssim}{0.961}{}{1}
\resultdef{rig/dt64b/abl_ctl}{train_minutes}{95}{}{1}
\resultdef{rig/dt64b/def3dgs}{cam_p1_psnr}{30.43}{}{1}
\resultdef{rig/dt64b/def3dgs}{cam_p2_psnr}{32.70}{}{1}
\resultdef{rig/dt64b/def3dgs}{cam_p3_psnr}{32.01}{}{1}
\resultdef{rig/dt64b/def3dgs}{cam_p4_psnr}{31.02}{}{1}
\resultdef{rig/dt64b/def3dgs}{lpips}{0.052}{}{1}
\resultdef{rig/dt64b/def3dgs}{mask_lpips}{0.107}{}{1}
\resultdef{rig/dt64b/def3dgs}{mask_psnr}{20.51}{}{1}
\resultdef{rig/dt64b/def3dgs}{mask_ssim}{0.815}{}{1}
\resultdef{rig/dt64b/def3dgs}{mid_lpips}{0.053}{}{1}
\resultdef{rig/dt64b/def3dgs}{mid_mask_lpips}{0.117}{}{1}
\resultdef{rig/dt64b/def3dgs}{mid_mask_psnr}{19.86}{}{1}
\resultdef{rig/dt64b/def3dgs}{mid_mask_ssim}{0.800}{}{1}
\resultdef{rig/dt64b/def3dgs}{mid_psnr}{30.98}{}{1}
\resultdef{rig/dt64b/def3dgs}{mid_ssim}{0.959}{}{1}
\resultdef{rig/dt64b/def3dgs}{psnr}{31.54}{}{1}
\resultdef{rig/dt64b/def3dgs}{ssim}{0.960}{}{1}
\resultdef{rig/dt64b/def3dgs}{train_minutes}{14}{}{1}
\resultdef{rig/dt64b/ed3dgs}{cam_p1_psnr}{29.62}{}{1}
\resultdef{rig/dt64b/ed3dgs}{cam_p2_psnr}{32.76}{}{1}
\resultdef{rig/dt64b/ed3dgs}{cam_p3_psnr}{31.74}{}{1}
\resultdef{rig/dt64b/ed3dgs}{cam_p4_psnr}{30.76}{}{1}
\resultdef{rig/dt64b/ed3dgs}{iter_ms_p50}{84}{}{1}
\resultdef{rig/dt64b/ed3dgs}{iter_ms_p95}{127}{}{1}
\resultdef{rig/dt64b/ed3dgs}{lpips}{0.064}{}{1}
\resultdef{rig/dt64b/ed3dgs}{mask_lpips}{0.156}{}{1}
\resultdef{rig/dt64b/ed3dgs}{mask_psnr}{20.26}{}{1}
\resultdef{rig/dt64b/ed3dgs}{mask_ssim}{0.779}{}{1}
\resultdef{rig/dt64b/ed3dgs}{mid_lpips}{0.065}{}{1}
\resultdef{rig/dt64b/ed3dgs}{mid_mask_lpips}{0.161}{}{1}
\resultdef{rig/dt64b/ed3dgs}{mid_mask_psnr}{20.02}{}{1}
\resultdef{rig/dt64b/ed3dgs}{mid_mask_ssim}{0.773}{}{1}
\resultdef{rig/dt64b/ed3dgs}{mid_psnr}{31.03}{}{1}
\resultdef{rig/dt64b/ed3dgs}{mid_ssim}{0.955}{}{1}
\resultdef{rig/dt64b/ed3dgs}{n_dynamic}{9343}{}{1}
\resultdef{rig/dt64b/ed3dgs}{n_static}{201655}{}{1}
\resultdef{rig/dt64b/ed3dgs}{psnr}{31.22}{}{1}
\resultdef{rig/dt64b/ed3dgs}{ssim}{0.956}{}{1}
\resultdef{rig/dt64b/ed3dgs}{train_minutes}{53}{}{1}
\resultdef{rig/dt64b/ed3dgs_main}{cam_p1_psnr}{29.62}{}{1}
\resultdef{rig/dt64b/ed3dgs_main}{cam_p2_psnr}{32.76}{}{1}
\resultdef{rig/dt64b/ed3dgs_main}{cam_p3_psnr}{31.74}{}{1}
\resultdef{rig/dt64b/ed3dgs_main}{cam_p4_psnr}{30.76}{}{1}
\resultdef{rig/dt64b/ed3dgs_main}{iter_ms_p50}{84}{}{1}
\resultdef{rig/dt64b/ed3dgs_main}{iter_ms_p95}{127}{}{1}
\resultdef{rig/dt64b/ed3dgs_main}{lpips}{0.064}{}{1}
\resultdef{rig/dt64b/ed3dgs_main}{mask_lpips}{0.156}{}{1}
\resultdef{rig/dt64b/ed3dgs_main}{mask_psnr}{20.26}{}{1}
\resultdef{rig/dt64b/ed3dgs_main}{mask_ssim}{0.779}{}{1}
\resultdef{rig/dt64b/ed3dgs_main}{mid_lpips}{0.065}{}{1}
\resultdef{rig/dt64b/ed3dgs_main}{mid_mask_lpips}{0.161}{}{1}
\resultdef{rig/dt64b/ed3dgs_main}{mid_mask_psnr}{20.02}{}{1}
\resultdef{rig/dt64b/ed3dgs_main}{mid_mask_ssim}{0.773}{}{1}
\resultdef{rig/dt64b/ed3dgs_main}{mid_psnr}{31.03}{}{1}
\resultdef{rig/dt64b/ed3dgs_main}{mid_ssim}{0.955}{}{1}
\resultdef{rig/dt64b/ed3dgs_main}{n_dynamic}{9343}{}{1}
\resultdef{rig/dt64b/ed3dgs_main}{n_static}{201655}{}{1}
\resultdef{rig/dt64b/ed3dgs_main}{psnr}{31.22}{}{1}
\resultdef{rig/dt64b/ed3dgs_main}{ssim}{0.956}{}{1}
\resultdef{rig/dt64b/ed3dgs_main}{train_minutes}{53}{}{1}
\resultdef{rig/dt64b/edmcgs}{cam_p1_psnr}{31.00}{}{1}
\resultdef{rig/dt64b/edmcgs}{cam_p2_psnr}{33.41}{}{1}
\resultdef{rig/dt64b/edmcgs}{cam_p3_psnr}{32.42}{}{1}
\resultdef{rig/dt64b/edmcgs}{cam_p4_psnr}{31.74}{}{1}
\resultdef{rig/dt64b/edmcgs}{iter_ms_p50}{34}{}{1}
\resultdef{rig/dt64b/edmcgs}{iter_ms_p95}{122}{}{1}
\resultdef{rig/dt64b/edmcgs}{lpips}{0.055}{}{1}
\resultdef{rig/dt64b/edmcgs}{mask_lpips}{0.103}{}{1}
\resultdef{rig/dt64b/edmcgs}{mask_psnr}{21.18}{}{1}
\resultdef{rig/dt64b/edmcgs}{mask_ssim}{0.829}{}{1}
\resultdef{rig/dt64b/edmcgs}{mid_lpips}{0.055}{}{1}
\resultdef{rig/dt64b/edmcgs}{mid_mask_lpips}{0.108}{}{1}
\resultdef{rig/dt64b/edmcgs}{mid_mask_psnr}{20.69}{}{1}
\resultdef{rig/dt64b/edmcgs}{mid_mask_ssim}{0.819}{}{1}
\resultdef{rig/dt64b/edmcgs}{mid_psnr}{31.72}{}{1}
\resultdef{rig/dt64b/edmcgs}{mid_ssim}{0.959}{}{1}
\resultdef{rig/dt64b/edmcgs}{n_dynamic}{30009}{}{1}
\resultdef{rig/dt64b/edmcgs}{n_static}{0}{}{1}
\resultdef{rig/dt64b/edmcgs}{psnr}{32.14}{}{1}
\resultdef{rig/dt64b/edmcgs}{ssim}{0.960}{}{1}
\resultdef{rig/dt64b/edmcgs}{train_minutes}{35}{}{1}
\resultdef{rig/dt64b/event4dgs}{cam_p1_psnr}{29.66}{}{1}
\resultdef{rig/dt64b/event4dgs}{cam_p2_psnr}{32.45}{}{1}
\resultdef{rig/dt64b/event4dgs}{cam_p3_psnr}{31.69}{}{1}
\resultdef{rig/dt64b/event4dgs}{cam_p4_psnr}{30.93}{}{1}
\resultdef{rig/dt64b/event4dgs}{iter_ms_p50}{235}{}{1}
\resultdef{rig/dt64b/event4dgs}{iter_ms_p95}{257}{}{1}
\resultdef{rig/dt64b/event4dgs}{lpips}{0.062}{}{1}
\resultdef{rig/dt64b/event4dgs}{mask_lpips}{0.143}{}{1}
\resultdef{rig/dt64b/event4dgs}{mask_psnr}{20.30}{}{1}
\resultdef{rig/dt64b/event4dgs}{mask_ssim}{0.776}{}{1}
\resultdef{rig/dt64b/event4dgs}{mid_lpips}{0.063}{}{1}
\resultdef{rig/dt64b/event4dgs}{mid_mask_lpips}{0.146}{}{1}
\resultdef{rig/dt64b/event4dgs}{mid_mask_psnr}{20.13}{}{1}
\resultdef{rig/dt64b/event4dgs}{mid_mask_ssim}{0.772}{}{1}
\resultdef{rig/dt64b/event4dgs}{mid_psnr}{31.05}{}{1}
\resultdef{rig/dt64b/event4dgs}{mid_ssim}{0.954}{}{1}
\resultdef{rig/dt64b/event4dgs}{n_dynamic}{0}{}{1}
\resultdef{rig/dt64b/event4dgs}{n_static}{223955}{}{1}
\resultdef{rig/dt64b/event4dgs}{psnr}{31.18}{}{1}
\resultdef{rig/dt64b/event4dgs}{ssim}{0.954}{}{1}
\resultdef{rig/dt64b/event4dgs}{train_minutes}{93}{}{1}
\resultdef{rig/dt64b/ours_S1}{cam_p1_psnr}{32.96}{}{1}
\resultdef{rig/dt64b/ours_S1}{cam_p2_psnr}{35.26}{}{1}
\resultdef{rig/dt64b/ours_S1}{cam_p3_psnr}{33.44}{}{1}
\resultdef{rig/dt64b/ours_S1}{cam_p4_psnr}{33.64}{}{1}
\resultdef{rig/dt64b/ours_S1}{iter_ms_p50}{35}{}{1}
\resultdef{rig/dt64b/ours_S1}{iter_ms_p95}{522}{}{1}
\resultdef{rig/dt64b/ours_S1}{lpips}{0.045}{}{1}
\resultdef{rig/dt64b/ours_S1}{mask_lpips}{0.068}{}{1}
\resultdef{rig/dt64b/ours_S1}{mask_psnr}{23.43}{}{1}
\resultdef{rig/dt64b/ours_S1}{mask_ssim}{0.848}{}{1}
\resultdef{rig/dt64b/ours_S1}{mid_lpips}{0.046}{}{1}
\resultdef{rig/dt64b/ours_S1}{mid_mask_lpips}{0.075}{}{1}
\resultdef{rig/dt64b/ours_S1}{mid_mask_psnr}{22.96}{}{1}
\resultdef{rig/dt64b/ours_S1}{mid_mask_ssim}{0.839}{}{1}
\resultdef{rig/dt64b/ours_S1}{mid_psnr}{33.49}{}{1}
\resultdef{rig/dt64b/ours_S1}{mid_ssim}{0.961}{}{1}
\resultdef{rig/dt64b/ours_S1}{n_dynamic}{11774}{}{1}
\resultdef{rig/dt64b/ours_S1}{n_static}{131606}{}{1}
\resultdef{rig/dt64b/ours_S1}{psnr}{33.82}{}{1}
\resultdef{rig/dt64b/ours_S1}{ssim}{0.961}{}{1}
\resultdef{rig/dt64b/ours_S1}{train_minutes}{97}{}{1}
\resultdef{rig/dt64b/rgbonly}{cam_p1_psnr}{26.87}{}{1}
\resultdef{rig/dt64b/rgbonly}{cam_p2_psnr}{29.36}{}{1}
\resultdef{rig/dt64b/rgbonly}{cam_p3_psnr}{28.96}{}{1}
\resultdef{rig/dt64b/rgbonly}{cam_p4_psnr}{29.04}{}{1}
\resultdef{rig/dt64b/rgbonly}{iter_ms_p50}{27}{}{1}
\resultdef{rig/dt64b/rgbonly}{iter_ms_p95}{29}{}{1}
\resultdef{rig/dt64b/rgbonly}{lpips}{0.059}{}{1}
\resultdef{rig/dt64b/rgbonly}{mask_lpips}{0.121}{}{1}
\resultdef{rig/dt64b/rgbonly}{mask_psnr}{17.43}{}{1}
\resultdef{rig/dt64b/rgbonly}{mask_ssim}{0.706}{}{1}
\resultdef{rig/dt64b/rgbonly}{mid_lpips}{0.061}{}{1}
\resultdef{rig/dt64b/rgbonly}{mid_mask_lpips}{0.132}{}{1}
\resultdef{rig/dt64b/rgbonly}{mid_mask_psnr}{17.12}{}{1}
\resultdef{rig/dt64b/rgbonly}{mid_mask_ssim}{0.695}{}{1}
\resultdef{rig/dt64b/rgbonly}{mid_psnr}{28.28}{}{1}
\resultdef{rig/dt64b/rgbonly}{mid_ssim}{0.949}{}{1}
\resultdef{rig/dt64b/rgbonly}{n_dynamic}{11801}{}{1}
\resultdef{rig/dt64b/rgbonly}{n_static}{127486}{}{1}
\resultdef{rig/dt64b/rgbonly}{psnr}{28.56}{}{1}
\resultdef{rig/dt64b/rgbonly}{ssim}{0.950}{}{1}
\resultdef{rig/dt64b/rgbonly}{train_minutes}{13}{}{1}
\resultdef{rig/fb16/4dgs}{cam_p1_psnr}{28.48}{}{1}
\resultdef{rig/fb16/4dgs}{cam_p2_psnr}{27.36}{}{1}
\resultdef{rig/fb16/4dgs}{cam_p3_psnr}{26.75}{}{1}
\resultdef{rig/fb16/4dgs}{cam_p4_psnr}{26.89}{}{1}
\resultdef{rig/fb16/4dgs}{lpips}{0.147}{}{1}
\resultdef{rig/fb16/4dgs}{mask_lpips}{0.169}{}{1}
\resultdef{rig/fb16/4dgs}{mask_psnr}{22.69}{}{1}
\resultdef{rig/fb16/4dgs}{mask_ssim}{0.709}{}{1}
\resultdef{rig/fb16/4dgs}{mid_lpips}{0.155}{}{1}
\resultdef{rig/fb16/4dgs}{mid_mask_lpips}{0.183}{}{1}
\resultdef{rig/fb16/4dgs}{mid_mask_psnr}{21.45}{}{1}
\resultdef{rig/fb16/4dgs}{mid_mask_ssim}{0.685}{}{1}
\resultdef{rig/fb16/4dgs}{mid_psnr}{26.32}{}{1}
\resultdef{rig/fb16/4dgs}{mid_ssim}{0.864}{}{1}
\resultdef{rig/fb16/4dgs}{psnr}{27.37}{}{1}
\resultdef{rig/fb16/4dgs}{ssim}{0.870}{}{1}
\resultdef{rig/fb16/4dgs}{train_minutes}{17}{}{1}
\resultdef{rig/fb16/abl_RawSF}{cam_p1_psnr}{33.13}{}{1}
\resultdef{rig/fb16/abl_RawSF}{cam_p2_psnr}{33.85}{}{1}
\resultdef{rig/fb16/abl_RawSF}{cam_p3_psnr}{32.20}{}{1}
\resultdef{rig/fb16/abl_RawSF}{cam_p4_psnr}{32.16}{}{1}
\resultdef{rig/fb16/abl_RawSF}{iter_ms_p50}{36}{}{1}
\resultdef{rig/fb16/abl_RawSF}{iter_ms_p95}{236}{}{1}
\resultdef{rig/fb16/abl_RawSF}{lpips}{0.088}{}{1}
\resultdef{rig/fb16/abl_RawSF}{mask_lpips}{0.085}{}{1}
\resultdef{rig/fb16/abl_RawSF}{mask_psnr}{28.40}{}{1}
\resultdef{rig/fb16/abl_RawSF}{mask_ssim}{0.839}{}{1}
\resultdef{rig/fb16/abl_RawSF}{mid_lpips}{0.090}{}{1}
\resultdef{rig/fb16/abl_RawSF}{mid_mask_lpips}{0.090}{}{1}
\resultdef{rig/fb16/abl_RawSF}{mid_mask_psnr}{28.06}{}{1}
\resultdef{rig/fb16/abl_RawSF}{mid_mask_ssim}{0.832}{}{1}
\resultdef{rig/fb16/abl_RawSF}{mid_psnr}{32.51}{}{1}
\resultdef{rig/fb16/abl_RawSF}{mid_ssim}{0.921}{}{1}
\resultdef{rig/fb16/abl_RawSF}{n_dynamic}{80034}{}{1}
\resultdef{rig/fb16/abl_RawSF}{n_static}{126162}{}{1}
\resultdef{rig/fb16/abl_RawSF}{psnr}{32.84}{}{1}
\resultdef{rig/fb16/abl_RawSF}{ssim}{0.923}{}{1}
\resultdef{rig/fb16/abl_RawSF}{train_minutes}{49}{}{1}
\resultdef{rig/fb16/abl_RawSL}{cam_p1_psnr}{32.84}{}{1}
\resultdef{rig/fb16/abl_RawSL}{cam_p2_psnr}{33.68}{}{1}
\resultdef{rig/fb16/abl_RawSL}{cam_p3_psnr}{32.42}{}{1}
\resultdef{rig/fb16/abl_RawSL}{cam_p4_psnr}{32.77}{}{1}
\resultdef{rig/fb16/abl_RawSL}{iter_ms_p50}{36}{}{1}
\resultdef{rig/fb16/abl_RawSL}{iter_ms_p95}{454}{}{1}
\resultdef{rig/fb16/abl_RawSL}{lpips}{0.084}{}{1}
\resultdef{rig/fb16/abl_RawSL}{mask_lpips}{0.079}{}{1}
\resultdef{rig/fb16/abl_RawSL}{mask_psnr}{28.67}{}{1}
\resultdef{rig/fb16/abl_RawSL}{mask_ssim}{0.843}{}{1}
\resultdef{rig/fb16/abl_RawSL}{mid_lpips}{0.087}{}{1}
\resultdef{rig/fb16/abl_RawSL}{mid_mask_lpips}{0.084}{}{1}
\resultdef{rig/fb16/abl_RawSL}{mid_mask_psnr}{28.25}{}{1}
\resultdef{rig/fb16/abl_RawSL}{mid_mask_ssim}{0.836}{}{1}
\resultdef{rig/fb16/abl_RawSL}{mid_psnr}{32.51}{}{1}
\resultdef{rig/fb16/abl_RawSL}{mid_ssim}{0.921}{}{1}
\resultdef{rig/fb16/abl_RawSL}{n_dynamic}{79753}{}{1}
\resultdef{rig/fb16/abl_RawSL}{n_static}{126003}{}{1}
\resultdef{rig/fb16/abl_RawSL}{psnr}{32.93}{}{1}
\resultdef{rig/fb16/abl_RawSL}{ssim}{0.924}{}{1}
\resultdef{rig/fb16/abl_RawSL}{train_minutes}{89}{}{1}
\resultdef{rig/fb16/abl_SF}{cam_p1_psnr}{34.10}{}{1}
\resultdef{rig/fb16/abl_SF}{cam_p2_psnr}{34.66}{}{1}
\resultdef{rig/fb16/abl_SF}{cam_p3_psnr}{34.08}{}{1}
\resultdef{rig/fb16/abl_SF}{cam_p4_psnr}{33.47}{}{1}
\resultdef{rig/fb16/abl_SF}{iter_ms_p50}{37}{}{1}
\resultdef{rig/fb16/abl_SF}{iter_ms_p95}{249}{}{1}
\resultdef{rig/fb16/abl_SF}{lpips}{0.084}{}{1}
\resultdef{rig/fb16/abl_SF}{mask_lpips}{0.077}{}{1}
\resultdef{rig/fb16/abl_SF}{mask_psnr}{29.90}{}{1}
\resultdef{rig/fb16/abl_SF}{mask_ssim}{0.875}{}{1}
\resultdef{rig/fb16/abl_SF}{mid_lpips}{0.087}{}{1}
\resultdef{rig/fb16/abl_SF}{mid_mask_lpips}{0.082}{}{1}
\resultdef{rig/fb16/abl_SF}{mid_mask_psnr}{29.46}{}{1}
\resultdef{rig/fb16/abl_SF}{mid_mask_ssim}{0.869}{}{1}
\resultdef{rig/fb16/abl_SF}{mid_psnr}{33.69}{}{1}
\resultdef{rig/fb16/abl_SF}{mid_ssim}{0.931}{}{1}
\resultdef{rig/fb16/abl_SF}{n_dynamic}{80354}{}{1}
\resultdef{rig/fb16/abl_SF}{n_static}{123669}{}{1}
\resultdef{rig/fb16/abl_SF}{psnr}{34.08}{}{1}
\resultdef{rig/fb16/abl_SF}{ssim}{0.933}{}{1}
\resultdef{rig/fb16/abl_SF}{train_minutes}{51}{}{1}
\resultdef{rig/fb16/abl_ctl}{cam_p1_psnr}{34.55}{}{1}
\resultdef{rig/fb16/abl_ctl}{cam_p2_psnr}{34.45}{}{1}
\resultdef{rig/fb16/abl_ctl}{cam_p3_psnr}{34.30}{}{1}
\resultdef{rig/fb16/abl_ctl}{cam_p4_psnr}{33.93}{}{1}
\resultdef{rig/fb16/abl_ctl}{iter_ms_p50}{38}{}{1}
\resultdef{rig/fb16/abl_ctl}{iter_ms_p95}{453}{}{1}
\resultdef{rig/fb16/abl_ctl}{lpips}{0.079}{}{1}
\resultdef{rig/fb16/abl_ctl}{mask_lpips}{0.072}{}{1}
\resultdef{rig/fb16/abl_ctl}{mask_psnr}{30.22}{}{1}
\resultdef{rig/fb16/abl_ctl}{mask_ssim}{0.876}{}{1}
\resultdef{rig/fb16/abl_ctl}{mid_lpips}{0.082}{}{1}
\resultdef{rig/fb16/abl_ctl}{mid_mask_lpips}{0.076}{}{1}
\resultdef{rig/fb16/abl_ctl}{mid_mask_psnr}{29.82}{}{1}
\resultdef{rig/fb16/abl_ctl}{mid_mask_ssim}{0.869}{}{1}
\resultdef{rig/fb16/abl_ctl}{mid_psnr}{33.95}{}{1}
\resultdef{rig/fb16/abl_ctl}{mid_ssim}{0.931}{}{1}
\resultdef{rig/fb16/abl_ctl}{n_dynamic}{78075}{}{1}
\resultdef{rig/fb16/abl_ctl}{n_static}{128726}{}{1}
\resultdef{rig/fb16/abl_ctl}{psnr}{34.31}{}{1}
\resultdef{rig/fb16/abl_ctl}{ssim}{0.933}{}{1}
\resultdef{rig/fb16/abl_ctl}{train_minutes}{90}{}{1}
\resultdef{rig/fb16/def3dgs}{cam_p1_psnr}{30.85}{}{1}
\resultdef{rig/fb16/def3dgs}{cam_p2_psnr}{30.02}{}{1}
\resultdef{rig/fb16/def3dgs}{cam_p3_psnr}{29.69}{}{1}
\resultdef{rig/fb16/def3dgs}{cam_p4_psnr}{30.92}{}{1}
\resultdef{rig/fb16/def3dgs}{lpips}{0.107}{}{1}
\resultdef{rig/fb16/def3dgs}{mask_lpips}{0.106}{}{1}
\resultdef{rig/fb16/def3dgs}{mask_psnr}{25.49}{}{1}
\resultdef{rig/fb16/def3dgs}{mask_ssim}{0.788}{}{1}
\resultdef{rig/fb16/def3dgs}{mid_lpips}{0.113}{}{1}
\resultdef{rig/fb16/def3dgs}{mid_mask_lpips}{0.116}{}{1}
\resultdef{rig/fb16/def3dgs}{mid_mask_psnr}{24.65}{}{1}
\resultdef{rig/fb16/def3dgs}{mid_mask_ssim}{0.773}{}{1}
\resultdef{rig/fb16/def3dgs}{mid_psnr}{29.59}{}{1}
\resultdef{rig/fb16/def3dgs}{mid_ssim}{0.901}{}{1}
\resultdef{rig/fb16/def3dgs}{psnr}{30.37}{}{1}
\resultdef{rig/fb16/def3dgs}{ssim}{0.905}{}{1}
\resultdef{rig/fb16/def3dgs}{train_minutes}{26}{}{1}
\resultdef{rig/fb16/ed3dgs}{cam_p1_psnr}{32.14}{}{1}
\resultdef{rig/fb16/ed3dgs}{cam_p2_psnr}{30.19}{}{1}
\resultdef{rig/fb16/ed3dgs}{cam_p3_psnr}{29.86}{}{1}
\resultdef{rig/fb16/ed3dgs}{cam_p4_psnr}{30.69}{}{1}
\resultdef{rig/fb16/ed3dgs}{iter_ms_p50}{115}{}{1}
\resultdef{rig/fb16/ed3dgs}{iter_ms_p95}{159}{}{1}
\resultdef{rig/fb16/ed3dgs}{lpips}{0.144}{}{1}
\resultdef{rig/fb16/ed3dgs}{mask_lpips}{0.171}{}{1}
\resultdef{rig/fb16/ed3dgs}{mask_psnr}{25.86}{}{1}
\resultdef{rig/fb16/ed3dgs}{mask_ssim}{0.775}{}{1}
\resultdef{rig/fb16/ed3dgs}{mid_lpips}{0.145}{}{1}
\resultdef{rig/fb16/ed3dgs}{mid_mask_lpips}{0.175}{}{1}
\resultdef{rig/fb16/ed3dgs}{mid_mask_psnr}{25.42}{}{1}
\resultdef{rig/fb16/ed3dgs}{mid_mask_ssim}{0.768}{}{1}
\resultdef{rig/fb16/ed3dgs}{mid_psnr}{30.31}{}{1}
\resultdef{rig/fb16/ed3dgs}{mid_ssim}{0.900}{}{1}
\resultdef{rig/fb16/ed3dgs}{n_dynamic}{34845}{}{1}
\resultdef{rig/fb16/ed3dgs}{n_static}{247444}{}{1}
\resultdef{rig/fb16/ed3dgs}{psnr}{30.72}{}{1}
\resultdef{rig/fb16/ed3dgs}{ssim}{0.903}{}{1}
\resultdef{rig/fb16/ed3dgs}{train_minutes}{52}{}{1}
\resultdef{rig/fb16/ed3dgs_guard}{cam_p1_psnr}{32.12}{}{1}
\resultdef{rig/fb16/ed3dgs_guard}{cam_p2_psnr}{30.25}{}{1}
\resultdef{rig/fb16/ed3dgs_guard}{cam_p3_psnr}{29.80}{}{1}
\resultdef{rig/fb16/ed3dgs_guard}{cam_p4_psnr}{30.20}{}{1}
\resultdef{rig/fb16/ed3dgs_guard}{iter_ms_p50}{96}{}{1}
\resultdef{rig/fb16/ed3dgs_guard}{iter_ms_p95}{144}{}{1}
\resultdef{rig/fb16/ed3dgs_guard}{lpips}{0.152}{}{1}
\resultdef{rig/fb16/ed3dgs_guard}{mask_lpips}{0.185}{}{1}
\resultdef{rig/fb16/ed3dgs_guard}{mask_psnr}{25.72}{}{1}
\resultdef{rig/fb16/ed3dgs_guard}{mask_ssim}{0.773}{}{1}
\resultdef{rig/fb16/ed3dgs_guard}{mid_lpips}{0.154}{}{1}
\resultdef{rig/fb16/ed3dgs_guard}{mid_mask_lpips}{0.190}{}{1}
\resultdef{rig/fb16/ed3dgs_guard}{mid_mask_psnr}{25.29}{}{1}
\resultdef{rig/fb16/ed3dgs_guard}{mid_mask_ssim}{0.766}{}{1}
\resultdef{rig/fb16/ed3dgs_guard}{mid_psnr}{30.18}{}{1}
\resultdef{rig/fb16/ed3dgs_guard}{mid_ssim}{0.900}{}{1}
\resultdef{rig/fb16/ed3dgs_guard}{n_dynamic}{23179}{}{1}
\resultdef{rig/fb16/ed3dgs_guard}{n_static}{257917}{}{1}
\resultdef{rig/fb16/ed3dgs_guard}{psnr}{30.59}{}{1}
\resultdef{rig/fb16/ed3dgs_guard}{ssim}{0.902}{}{1}
\resultdef{rig/fb16/ed3dgs_guard}{train_minutes}{48}{}{1}
\resultdef{rig/fb16/ed3dgs_main}{cam_p1_psnr}{32.14}{}{1}
\resultdef{rig/fb16/ed3dgs_main}{cam_p2_psnr}{30.19}{}{1}
\resultdef{rig/fb16/ed3dgs_main}{cam_p3_psnr}{29.86}{}{1}
\resultdef{rig/fb16/ed3dgs_main}{cam_p4_psnr}{30.69}{}{1}
\resultdef{rig/fb16/ed3dgs_main}{iter_ms_p50}{115}{}{1}
\resultdef{rig/fb16/ed3dgs_main}{iter_ms_p95}{159}{}{1}
\resultdef{rig/fb16/ed3dgs_main}{lpips}{0.144}{}{1}
\resultdef{rig/fb16/ed3dgs_main}{mask_lpips}{0.171}{}{1}
\resultdef{rig/fb16/ed3dgs_main}{mask_psnr}{25.86}{}{1}
\resultdef{rig/fb16/ed3dgs_main}{mask_ssim}{0.775}{}{1}
\resultdef{rig/fb16/ed3dgs_main}{mid_lpips}{0.145}{}{1}
\resultdef{rig/fb16/ed3dgs_main}{mid_mask_lpips}{0.175}{}{1}
\resultdef{rig/fb16/ed3dgs_main}{mid_mask_psnr}{25.42}{}{1}
\resultdef{rig/fb16/ed3dgs_main}{mid_mask_ssim}{0.768}{}{1}
\resultdef{rig/fb16/ed3dgs_main}{mid_psnr}{30.31}{}{1}
\resultdef{rig/fb16/ed3dgs_main}{mid_ssim}{0.900}{}{1}
\resultdef{rig/fb16/ed3dgs_main}{n_dynamic}{34845}{}{1}
\resultdef{rig/fb16/ed3dgs_main}{n_static}{247444}{}{1}
\resultdef{rig/fb16/ed3dgs_main}{psnr}{30.72}{}{1}
\resultdef{rig/fb16/ed3dgs_main}{ssim}{0.903}{}{1}
\resultdef{rig/fb16/ed3dgs_main}{train_minutes}{52}{}{1}
\resultdef{rig/fb16/edmcgs}{cam_p1_psnr}{31.17}{}{1}
\resultdef{rig/fb16/edmcgs}{cam_p2_psnr}{30.04}{}{1}
\resultdef{rig/fb16/edmcgs}{cam_p3_psnr}{29.52}{}{1}
\resultdef{rig/fb16/edmcgs}{cam_p4_psnr}{30.56}{}{1}
\resultdef{rig/fb16/edmcgs}{iter_ms_p50}{26}{}{1}
\resultdef{rig/fb16/edmcgs}{iter_ms_p95}{63}{}{1}
\resultdef{rig/fb16/edmcgs}{lpips}{0.160}{}{1}
\resultdef{rig/fb16/edmcgs}{mask_lpips}{0.183}{}{1}
\resultdef{rig/fb16/edmcgs}{mask_psnr}{25.45}{}{1}
\resultdef{rig/fb16/edmcgs}{mask_ssim}{0.777}{}{1}
\resultdef{rig/fb16/edmcgs}{mid_lpips}{0.164}{}{1}
\resultdef{rig/fb16/edmcgs}{mid_mask_lpips}{0.190}{}{1}
\resultdef{rig/fb16/edmcgs}{mid_mask_psnr}{24.67}{}{1}
\resultdef{rig/fb16/edmcgs}{mid_mask_ssim}{0.764}{}{1}
\resultdef{rig/fb16/edmcgs}{mid_psnr}{29.59}{}{1}
\resultdef{rig/fb16/edmcgs}{mid_ssim}{0.896}{}{1}
\resultdef{rig/fb16/edmcgs}{n_dynamic}{17402}{}{1}
\resultdef{rig/fb16/edmcgs}{n_static}{0}{}{1}
\resultdef{rig/fb16/edmcgs}{psnr}{30.32}{}{1}
\resultdef{rig/fb16/edmcgs}{ssim}{0.900}{}{1}
\resultdef{rig/fb16/edmcgs}{train_minutes}{24}{}{1}
\resultdef{rig/fb16/event4dgs}{cam_p1_psnr}{31.68}{}{1}
\resultdef{rig/fb16/event4dgs}{cam_p2_psnr}{29.76}{}{1}
\resultdef{rig/fb16/event4dgs}{cam_p3_psnr}{29.52}{}{1}
\resultdef{rig/fb16/event4dgs}{cam_p4_psnr}{30.65}{}{1}
\resultdef{rig/fb16/event4dgs}{iter_ms_p50}{286}{}{1}
\resultdef{rig/fb16/event4dgs}{iter_ms_p95}{323}{}{1}
\resultdef{rig/fb16/event4dgs}{lpips}{0.149}{}{1}
\resultdef{rig/fb16/event4dgs}{mask_lpips}{0.176}{}{1}
\resultdef{rig/fb16/event4dgs}{mask_psnr}{25.59}{}{1}
\resultdef{rig/fb16/event4dgs}{mask_ssim}{0.771}{}{1}
\resultdef{rig/fb16/event4dgs}{mid_lpips}{0.151}{}{1}
\resultdef{rig/fb16/event4dgs}{mid_mask_lpips}{0.181}{}{1}
\resultdef{rig/fb16/event4dgs}{mid_mask_psnr}{25.16}{}{1}
\resultdef{rig/fb16/event4dgs}{mid_mask_ssim}{0.763}{}{1}
\resultdef{rig/fb16/event4dgs}{mid_psnr}{30.01}{}{1}
\resultdef{rig/fb16/event4dgs}{mid_ssim}{0.896}{}{1}
\resultdef{rig/fb16/event4dgs}{n_dynamic}{0}{}{1}
\resultdef{rig/fb16/event4dgs}{n_static}{273866}{}{1}
\resultdef{rig/fb16/event4dgs}{psnr}{30.40}{}{1}
\resultdef{rig/fb16/event4dgs}{ssim}{0.899}{}{1}
\resultdef{rig/fb16/event4dgs}{train_minutes}{114}{}{1}
\resultdef{rig/fb16/ours_S1}{cam_p1_psnr}{34.17}{}{1}
\resultdef{rig/fb16/ours_S1}{cam_p2_psnr}{34.51}{}{1}
\resultdef{rig/fb16/ours_S1}{cam_p3_psnr}{34.29}{}{1}
\resultdef{rig/fb16/ours_S1}{cam_p4_psnr}{34.03}{}{1}
\resultdef{rig/fb16/ours_S1}{iter_ms_p50}{39}{}{1}
\resultdef{rig/fb16/ours_S1}{iter_ms_p95}{470}{}{1}
\resultdef{rig/fb16/ours_S1}{lpips}{0.079}{}{1}
\resultdef{rig/fb16/ours_S1}{mask_lpips}{0.072}{}{1}
\resultdef{rig/fb16/ours_S1}{mask_psnr}{30.17}{}{1}
\resultdef{rig/fb16/ours_S1}{mask_ssim}{0.876}{}{1}
\resultdef{rig/fb16/ours_S1}{mid_lpips}{0.082}{}{1}
\resultdef{rig/fb16/ours_S1}{mid_mask_lpips}{0.077}{}{1}
\resultdef{rig/fb16/ours_S1}{mid_mask_psnr}{29.71}{}{1}
\resultdef{rig/fb16/ours_S1}{mid_mask_ssim}{0.868}{}{1}
\resultdef{rig/fb16/ours_S1}{mid_psnr}{33.85}{}{1}
\resultdef{rig/fb16/ours_S1}{mid_ssim}{0.931}{}{1}
\resultdef{rig/fb16/ours_S1}{n_dynamic}{79135}{}{1}
\resultdef{rig/fb16/ours_S1}{n_static}{124674}{}{1}
\resultdef{rig/fb16/ours_S1}{psnr}{34.25}{}{1}
\resultdef{rig/fb16/ours_S1}{ssim}{0.933}{}{1}
\resultdef{rig/fb16/ours_S1}{train_minutes}{94}{}{1}
\resultdef{rig/fb16/rgbonly}{cam_p1_psnr}{28.20}{}{1}
\resultdef{rig/fb16/rgbonly}{cam_p2_psnr}{26.79}{}{1}
\resultdef{rig/fb16/rgbonly}{cam_p3_psnr}{26.34}{}{1}
\resultdef{rig/fb16/rgbonly}{cam_p4_psnr}{26.17}{}{1}
\resultdef{rig/fb16/rgbonly}{iter_ms_p50}{27}{}{1}
\resultdef{rig/fb16/rgbonly}{iter_ms_p95}{29}{}{1}
\resultdef{rig/fb16/rgbonly}{lpips}{0.132}{}{1}
\resultdef{rig/fb16/rgbonly}{mask_lpips}{0.159}{}{1}
\resultdef{rig/fb16/rgbonly}{mask_psnr}{22.07}{}{1}
\resultdef{rig/fb16/rgbonly}{mask_ssim}{0.674}{}{1}
\resultdef{rig/fb16/rgbonly}{mid_lpips}{0.135}{}{1}
\resultdef{rig/fb16/rgbonly}{mid_mask_lpips}{0.166}{}{1}
\resultdef{rig/fb16/rgbonly}{mid_mask_psnr}{22.07}{}{1}
\resultdef{rig/fb16/rgbonly}{mid_mask_ssim}{0.679}{}{1}
\resultdef{rig/fb16/rgbonly}{mid_psnr}{26.80}{}{1}
\resultdef{rig/fb16/rgbonly}{mid_ssim}{0.867}{}{1}
\resultdef{rig/fb16/rgbonly}{n_dynamic}{87138}{}{1}
\resultdef{rig/fb16/rgbonly}{n_static}{118677}{}{1}
\resultdef{rig/fb16/rgbonly}{psnr}{26.87}{}{1}
\resultdef{rig/fb16/rgbonly}{ssim}{0.867}{}{1}
\resultdef{rig/fb16/rgbonly}{train_minutes}{13}{}{1}
\resultdef{rig/fb16/vfi_cbml}{cam_p1_psnr}{30.91}{}{1}
\resultdef{rig/fb16/vfi_cbml}{cam_p2_psnr}{28.88}{}{1}
\resultdef{rig/fb16/vfi_cbml}{cam_p3_psnr}{28.73}{}{1}
\resultdef{rig/fb16/vfi_cbml}{cam_p4_psnr}{30.68}{}{1}
\resultdef{rig/fb16/vfi_cbml}{lpips}{0.102}{}{1}
\resultdef{rig/fb16/vfi_cbml}{mask_lpips}{0.113}{}{1}
\resultdef{rig/fb16/vfi_cbml}{mask_psnr}{25.00}{}{1}
\resultdef{rig/fb16/vfi_cbml}{mask_ssim}{0.760}{}{1}
\resultdef{rig/fb16/vfi_cbml}{mid_lpips}{0.106}{}{1}
\resultdef{rig/fb16/vfi_cbml}{mid_mask_lpips}{0.119}{}{1}
\resultdef{rig/fb16/vfi_cbml}{mid_mask_psnr}{24.42}{}{1}
\resultdef{rig/fb16/vfi_cbml}{mid_mask_ssim}{0.748}{}{1}
\resultdef{rig/fb16/vfi_cbml}{mid_psnr}{29.27}{}{1}
\resultdef{rig/fb16/vfi_cbml}{mid_ssim}{0.892}{}{1}
\resultdef{rig/fb16/vfi_cbml}{psnr}{29.80}{}{1}
\resultdef{rig/fb16/vfi_cbml}{ssim}{0.896}{}{1}
\resultdef{rig/fb16/vfi_hold}{cam_p1_psnr}{28.94}{}{1}
\resultdef{rig/fb16/vfi_hold}{cam_p2_psnr}{28.06}{}{1}
\resultdef{rig/fb16/vfi_hold}{cam_p3_psnr}{27.73}{}{1}
\resultdef{rig/fb16/vfi_hold}{cam_p4_psnr}{29.65}{}{1}
\resultdef{rig/fb16/vfi_hold}{lpips}{0.051}{}{1}
\resultdef{rig/fb16/vfi_hold}{mask_lpips}{0.072}{}{1}
\resultdef{rig/fb16/vfi_hold}{mask_psnr}{23.92}{}{1}
\resultdef{rig/fb16/vfi_hold}{mask_ssim}{0.746}{}{1}
\resultdef{rig/fb16/vfi_hold}{mid_lpips}{0.055}{}{1}
\resultdef{rig/fb16/vfi_hold}{mid_mask_lpips}{0.080}{}{1}
\resultdef{rig/fb16/vfi_hold}{mid_mask_psnr}{23.33}{}{1}
\resultdef{rig/fb16/vfi_hold}{mid_mask_ssim}{0.737}{}{1}
\resultdef{rig/fb16/vfi_hold}{mid_psnr}{28.07}{}{1}
\resultdef{rig/fb16/vfi_hold}{mid_ssim}{0.874}{}{1}
\resultdef{rig/fb16/vfi_hold}{psnr}{28.60}{}{1}
\resultdef{rig/fb16/vfi_hold}{ssim}{0.876}{}{1}
\resultdef{rig/fb16/vfi_tl}{cam_p1_psnr}{32.90}{}{1}
\resultdef{rig/fb16/vfi_tl}{cam_p2_psnr}{31.81}{}{1}
\resultdef{rig/fb16/vfi_tl}{cam_p3_psnr}{32.00}{}{1}
\resultdef{rig/fb16/vfi_tl}{cam_p4_psnr}{33.52}{}{1}
\resultdef{rig/fb16/vfi_tl}{lpips}{0.043}{}{1}
\resultdef{rig/fb16/vfi_tl}{mask_lpips}{0.053}{}{1}
\resultdef{rig/fb16/vfi_tl}{mask_psnr}{28.32}{}{1}
\resultdef{rig/fb16/vfi_tl}{mask_ssim}{0.837}{}{1}
\resultdef{rig/fb16/vfi_tl}{mid_lpips}{0.046}{}{1}
\resultdef{rig/fb16/vfi_tl}{mid_mask_lpips}{0.058}{}{1}
\resultdef{rig/fb16/vfi_tl}{mid_mask_psnr}{27.67}{}{1}
\resultdef{rig/fb16/vfi_tl}{mid_mask_ssim}{0.824}{}{1}
\resultdef{rig/fb16/vfi_tl}{mid_psnr}{31.99}{}{1}
\resultdef{rig/fb16/vfi_tl}{mid_ssim}{0.903}{}{1}
\resultdef{rig/fb16/vfi_tl}{psnr}{32.56}{}{1}
\resultdef{rig/fb16/vfi_tl}{ssim}{0.908}{}{1}
\resultdef{rig/fb16_5hz/4dgs}{cam_p1_psnr}{31.81}{}{1}
\resultdef{rig/fb16_5hz/4dgs}{cam_p2_psnr}{30.79}{}{1}
\resultdef{rig/fb16_5hz/4dgs}{cam_p3_psnr}{29.67}{}{1}
\resultdef{rig/fb16_5hz/4dgs}{cam_p4_psnr}{30.28}{}{1}
\resultdef{rig/fb16_5hz/4dgs}{lpips}{0.138}{}{1}
\resultdef{rig/fb16_5hz/4dgs}{mask_lpips}{0.149}{}{1}
\resultdef{rig/fb16_5hz/4dgs}{mask_psnr}{26.21}{}{1}
\resultdef{rig/fb16_5hz/4dgs}{mask_ssim}{0.784}{}{1}
\resultdef{rig/fb16_5hz/4dgs}{mid_lpips}{0.138}{}{1}
\resultdef{rig/fb16_5hz/4dgs}{mid_mask_lpips}{0.149}{}{1}
\resultdef{rig/fb16_5hz/4dgs}{mid_mask_psnr}{26.21}{}{1}
\resultdef{rig/fb16_5hz/4dgs}{mid_mask_ssim}{0.784}{}{1}
\resultdef{rig/fb16_5hz/4dgs}{mid_psnr}{30.64}{}{1}
\resultdef{rig/fb16_5hz/4dgs}{mid_ssim}{0.896}{}{1}
\resultdef{rig/fb16_5hz/4dgs}{psnr}{30.64}{}{1}
\resultdef{rig/fb16_5hz/4dgs}{ssim}{0.896}{}{1}
\resultdef{rig/fb16_5hz/4dgs}{train_minutes}{17}{}{1}
\resultdef{rig/fb16_5hz/def3dgs}{cam_p1_psnr}{32.22}{}{1}
\resultdef{rig/fb16_5hz/def3dgs}{cam_p2_psnr}{31.43}{}{1}
\resultdef{rig/fb16_5hz/def3dgs}{cam_p3_psnr}{30.83}{}{1}
\resultdef{rig/fb16_5hz/def3dgs}{cam_p4_psnr}{32.11}{}{1}
\resultdef{rig/fb16_5hz/def3dgs}{lpips}{0.110}{}{1}
\resultdef{rig/fb16_5hz/def3dgs}{mask_lpips}{0.113}{}{1}
\resultdef{rig/fb16_5hz/def3dgs}{mask_psnr}{26.90}{}{1}
\resultdef{rig/fb16_5hz/def3dgs}{mask_ssim}{0.817}{}{1}
\resultdef{rig/fb16_5hz/def3dgs}{mid_lpips}{0.110}{}{1}
\resultdef{rig/fb16_5hz/def3dgs}{mid_mask_lpips}{0.113}{}{1}
\resultdef{rig/fb16_5hz/def3dgs}{mid_mask_psnr}{26.90}{}{1}
\resultdef{rig/fb16_5hz/def3dgs}{mid_mask_ssim}{0.817}{}{1}
\resultdef{rig/fb16_5hz/def3dgs}{mid_psnr}{31.65}{}{1}
\resultdef{rig/fb16_5hz/def3dgs}{mid_ssim}{0.916}{}{1}
\resultdef{rig/fb16_5hz/def3dgs}{psnr}{31.65}{}{1}
\resultdef{rig/fb16_5hz/def3dgs}{ssim}{0.916}{}{1}
\resultdef{rig/fb16_5hz/def3dgs}{train_minutes}{28}{}{1}
\resultdef{rig/fb16_5hz/ed3dgs}{cam_p1_psnr}{33.48}{}{1}
\resultdef{rig/fb16_5hz/ed3dgs}{cam_p2_psnr}{32.21}{}{1}
\resultdef{rig/fb16_5hz/ed3dgs}{cam_p3_psnr}{31.44}{}{1}
\resultdef{rig/fb16_5hz/ed3dgs}{cam_p4_psnr}{31.86}{}{1}
\resultdef{rig/fb16_5hz/ed3dgs}{iter_ms_p50}{92}{}{1}
\resultdef{rig/fb16_5hz/ed3dgs}{iter_ms_p95}{136}{}{1}
\resultdef{rig/fb16_5hz/ed3dgs}{lpips}{0.140}{}{1}
\resultdef{rig/fb16_5hz/ed3dgs}{mask_lpips}{0.161}{}{1}
\resultdef{rig/fb16_5hz/ed3dgs}{mask_psnr}{27.62}{}{1}
\resultdef{rig/fb16_5hz/ed3dgs}{mask_ssim}{0.812}{}{1}
\resultdef{rig/fb16_5hz/ed3dgs}{mid_lpips}{0.140}{}{1}
\resultdef{rig/fb16_5hz/ed3dgs}{mid_mask_lpips}{0.161}{}{1}
\resultdef{rig/fb16_5hz/ed3dgs}{mid_mask_psnr}{27.62}{}{1}
\resultdef{rig/fb16_5hz/ed3dgs}{mid_mask_ssim}{0.812}{}{1}
\resultdef{rig/fb16_5hz/ed3dgs}{mid_psnr}{32.25}{}{1}
\resultdef{rig/fb16_5hz/ed3dgs}{mid_ssim}{0.914}{}{1}
\resultdef{rig/fb16_5hz/ed3dgs}{n_dynamic}{30123}{}{1}
\resultdef{rig/fb16_5hz/ed3dgs}{n_static}{248568}{}{1}
\resultdef{rig/fb16_5hz/ed3dgs}{psnr}{32.25}{}{1}
\resultdef{rig/fb16_5hz/ed3dgs}{ssim}{0.914}{}{1}
\resultdef{rig/fb16_5hz/ed3dgs}{train_minutes}{44}{}{1}
\resultdef{rig/fb16_5hz/ed3dgs_guard}{cam_p1_psnr}{33.44}{}{1}
\resultdef{rig/fb16_5hz/ed3dgs_guard}{cam_p2_psnr}{32.07}{}{1}
\resultdef{rig/fb16_5hz/ed3dgs_guard}{cam_p3_psnr}{30.85}{}{1}
\resultdef{rig/fb16_5hz/ed3dgs_guard}{cam_p4_psnr}{31.45}{}{1}
\resultdef{rig/fb16_5hz/ed3dgs_guard}{iter_ms_p50}{147}{}{1}
\resultdef{rig/fb16_5hz/ed3dgs_guard}{iter_ms_p95}{194}{}{1}
\resultdef{rig/fb16_5hz/ed3dgs_guard}{lpips}{0.148}{}{1}
\resultdef{rig/fb16_5hz/ed3dgs_guard}{mask_lpips}{0.178}{}{1}
\resultdef{rig/fb16_5hz/ed3dgs_guard}{mask_psnr}{27.25}{}{1}
\resultdef{rig/fb16_5hz/ed3dgs_guard}{mask_ssim}{0.801}{}{1}
\resultdef{rig/fb16_5hz/ed3dgs_guard}{mid_lpips}{0.148}{}{1}
\resultdef{rig/fb16_5hz/ed3dgs_guard}{mid_mask_lpips}{0.178}{}{1}
\resultdef{rig/fb16_5hz/ed3dgs_guard}{mid_mask_psnr}{27.25}{}{1}
\resultdef{rig/fb16_5hz/ed3dgs_guard}{mid_mask_ssim}{0.801}{}{1}
\resultdef{rig/fb16_5hz/ed3dgs_guard}{mid_psnr}{31.95}{}{1}
\resultdef{rig/fb16_5hz/ed3dgs_guard}{mid_ssim}{0.911}{}{1}
\resultdef{rig/fb16_5hz/ed3dgs_guard}{n_dynamic}{70371}{}{1}
\resultdef{rig/fb16_5hz/ed3dgs_guard}{n_static}{256612}{}{1}
\resultdef{rig/fb16_5hz/ed3dgs_guard}{psnr}{31.95}{}{1}
\resultdef{rig/fb16_5hz/ed3dgs_guard}{ssim}{0.911}{}{1}
\resultdef{rig/fb16_5hz/ed3dgs_guard}{train_minutes}{65}{}{1}
\resultdef{rig/fb16_5hz/ed3dgs_main}{cam_p1_psnr}{33.48}{}{1}
\resultdef{rig/fb16_5hz/ed3dgs_main}{cam_p2_psnr}{32.21}{}{1}
\resultdef{rig/fb16_5hz/ed3dgs_main}{cam_p3_psnr}{31.44}{}{1}
\resultdef{rig/fb16_5hz/ed3dgs_main}{cam_p4_psnr}{31.86}{}{1}
\resultdef{rig/fb16_5hz/ed3dgs_main}{iter_ms_p50}{92}{}{1}
\resultdef{rig/fb16_5hz/ed3dgs_main}{iter_ms_p95}{136}{}{1}
\resultdef{rig/fb16_5hz/ed3dgs_main}{lpips}{0.140}{}{1}
\resultdef{rig/fb16_5hz/ed3dgs_main}{mask_lpips}{0.161}{}{1}
\resultdef{rig/fb16_5hz/ed3dgs_main}{mask_psnr}{27.62}{}{1}
\resultdef{rig/fb16_5hz/ed3dgs_main}{mask_ssim}{0.812}{}{1}
\resultdef{rig/fb16_5hz/ed3dgs_main}{mid_lpips}{0.140}{}{1}
\resultdef{rig/fb16_5hz/ed3dgs_main}{mid_mask_lpips}{0.161}{}{1}
\resultdef{rig/fb16_5hz/ed3dgs_main}{mid_mask_psnr}{27.62}{}{1}
\resultdef{rig/fb16_5hz/ed3dgs_main}{mid_mask_ssim}{0.812}{}{1}
\resultdef{rig/fb16_5hz/ed3dgs_main}{mid_psnr}{32.25}{}{1}
\resultdef{rig/fb16_5hz/ed3dgs_main}{mid_ssim}{0.914}{}{1}
\resultdef{rig/fb16_5hz/ed3dgs_main}{n_dynamic}{30123}{}{1}
\resultdef{rig/fb16_5hz/ed3dgs_main}{n_static}{248568}{}{1}
\resultdef{rig/fb16_5hz/ed3dgs_main}{psnr}{32.25}{}{1}
\resultdef{rig/fb16_5hz/ed3dgs_main}{ssim}{0.914}{}{1}
\resultdef{rig/fb16_5hz/ed3dgs_main}{train_minutes}{44}{}{1}
\resultdef{rig/fb16_5hz/edmcgs}{cam_p1_psnr}{33.03}{}{1}
\resultdef{rig/fb16_5hz/edmcgs}{cam_p2_psnr}{31.67}{}{1}
\resultdef{rig/fb16_5hz/edmcgs}{cam_p3_psnr}{31.20}{}{1}
\resultdef{rig/fb16_5hz/edmcgs}{cam_p4_psnr}{31.72}{}{1}
\resultdef{rig/fb16_5hz/edmcgs}{iter_ms_p50}{27}{}{1}
\resultdef{rig/fb16_5hz/edmcgs}{iter_ms_p95}{65}{}{1}
\resultdef{rig/fb16_5hz/edmcgs}{lpips}{0.147}{}{1}
\resultdef{rig/fb16_5hz/edmcgs}{mask_lpips}{0.161}{}{1}
\resultdef{rig/fb16_5hz/edmcgs}{mask_psnr}{27.15}{}{1}
\resultdef{rig/fb16_5hz/edmcgs}{mask_ssim}{0.809}{}{1}
\resultdef{rig/fb16_5hz/edmcgs}{mid_lpips}{0.147}{}{1}
\resultdef{rig/fb16_5hz/edmcgs}{mid_mask_lpips}{0.161}{}{1}
\resultdef{rig/fb16_5hz/edmcgs}{mid_mask_psnr}{27.15}{}{1}
\resultdef{rig/fb16_5hz/edmcgs}{mid_mask_ssim}{0.809}{}{1}
\resultdef{rig/fb16_5hz/edmcgs}{mid_psnr}{31.91}{}{1}
\resultdef{rig/fb16_5hz/edmcgs}{mid_ssim}{0.911}{}{1}
\resultdef{rig/fb16_5hz/edmcgs}{n_dynamic}{21488}{}{1}
\resultdef{rig/fb16_5hz/edmcgs}{n_static}{0}{}{1}
\resultdef{rig/fb16_5hz/edmcgs}{psnr}{31.91}{}{1}
\resultdef{rig/fb16_5hz/edmcgs}{ssim}{0.911}{}{1}
\resultdef{rig/fb16_5hz/edmcgs}{train_minutes}{24}{}{1}
\resultdef{rig/fb16_5hz/event4dgs}{cam_p1_psnr}{33.37}{}{1}
\resultdef{rig/fb16_5hz/event4dgs}{cam_p2_psnr}{31.26}{}{1}
\resultdef{rig/fb16_5hz/event4dgs}{cam_p3_psnr}{30.89}{}{1}
\resultdef{rig/fb16_5hz/event4dgs}{cam_p4_psnr}{31.75}{}{1}
\resultdef{rig/fb16_5hz/event4dgs}{iter_ms_p50}{427}{}{1}
\resultdef{rig/fb16_5hz/event4dgs}{iter_ms_p95}{509}{}{1}
\resultdef{rig/fb16_5hz/event4dgs}{lpips}{0.162}{}{1}
\resultdef{rig/fb16_5hz/event4dgs}{mask_lpips}{0.196}{}{1}
\resultdef{rig/fb16_5hz/event4dgs}{mask_psnr}{27.05}{}{1}
\resultdef{rig/fb16_5hz/event4dgs}{mask_ssim}{0.796}{}{1}
\resultdef{rig/fb16_5hz/event4dgs}{mid_lpips}{0.162}{}{1}
\resultdef{rig/fb16_5hz/event4dgs}{mid_mask_lpips}{0.196}{}{1}
\resultdef{rig/fb16_5hz/event4dgs}{mid_mask_psnr}{27.05}{}{1}
\resultdef{rig/fb16_5hz/event4dgs}{mid_mask_ssim}{0.796}{}{1}
\resultdef{rig/fb16_5hz/event4dgs}{mid_psnr}{31.82}{}{1}
\resultdef{rig/fb16_5hz/event4dgs}{mid_ssim}{0.908}{}{1}
\resultdef{rig/fb16_5hz/event4dgs}{n_dynamic}{0}{}{1}
\resultdef{rig/fb16_5hz/event4dgs}{n_static}{304554}{}{1}
\resultdef{rig/fb16_5hz/event4dgs}{psnr}{31.82}{}{1}
\resultdef{rig/fb16_5hz/event4dgs}{ssim}{0.908}{}{1}
\resultdef{rig/fb16_5hz/event4dgs}{train_minutes}{170}{}{1}
\resultdef{rig/fb16_5hz/ours_S1}{cam_p1_psnr}{35.92}{}{1}
\resultdef{rig/fb16_5hz/ours_S1}{cam_p2_psnr}{36.25}{}{1}
\resultdef{rig/fb16_5hz/ours_S1}{cam_p3_psnr}{35.80}{}{1}
\resultdef{rig/fb16_5hz/ours_S1}{cam_p4_psnr}{34.89}{}{1}
\resultdef{rig/fb16_5hz/ours_S1}{iter_ms_p50}{29}{}{1}
\resultdef{rig/fb16_5hz/ours_S1}{iter_ms_p95}{395}{}{1}
\resultdef{rig/fb16_5hz/ours_S1}{lpips}{0.081}{}{1}
\resultdef{rig/fb16_5hz/ours_S1}{mask_lpips}{0.068}{}{1}
\resultdef{rig/fb16_5hz/ours_S1}{mask_psnr}{31.87}{}{1}
\resultdef{rig/fb16_5hz/ours_S1}{mask_ssim}{0.905}{}{1}
\resultdef{rig/fb16_5hz/ours_S1}{mid_lpips}{0.081}{}{1}
\resultdef{rig/fb16_5hz/ours_S1}{mid_mask_lpips}{0.068}{}{1}
\resultdef{rig/fb16_5hz/ours_S1}{mid_mask_psnr}{31.87}{}{1}
\resultdef{rig/fb16_5hz/ours_S1}{mid_mask_ssim}{0.905}{}{1}
\resultdef{rig/fb16_5hz/ours_S1}{mid_psnr}{35.72}{}{1}
\resultdef{rig/fb16_5hz/ours_S1}{mid_ssim}{0.943}{}{1}
\resultdef{rig/fb16_5hz/ours_S1}{n_dynamic}{79536}{}{1}
\resultdef{rig/fb16_5hz/ours_S1}{n_static}{125675}{}{1}
\resultdef{rig/fb16_5hz/ours_S1}{psnr}{35.72}{}{1}
\resultdef{rig/fb16_5hz/ours_S1}{ssim}{0.943}{}{1}
\resultdef{rig/fb16_5hz/ours_S1}{train_minutes}{77}{}{1}
\resultdef{rig/fb16_5hz/rgbonly}{cam_p1_psnr}{32.16}{}{1}
\resultdef{rig/fb16_5hz/rgbonly}{cam_p2_psnr}{31.07}{}{1}
\resultdef{rig/fb16_5hz/rgbonly}{cam_p3_psnr}{30.98}{}{1}
\resultdef{rig/fb16_5hz/rgbonly}{cam_p4_psnr}{31.13}{}{1}
\resultdef{rig/fb16_5hz/rgbonly}{iter_ms_p50}{28}{}{1}
\resultdef{rig/fb16_5hz/rgbonly}{iter_ms_p95}{30}{}{1}
\resultdef{rig/fb16_5hz/rgbonly}{lpips}{0.089}{}{1}
\resultdef{rig/fb16_5hz/rgbonly}{mask_lpips}{0.081}{}{1}
\resultdef{rig/fb16_5hz/rgbonly}{mask_psnr}{26.58}{}{1}
\resultdef{rig/fb16_5hz/rgbonly}{mask_ssim}{0.798}{}{1}
\resultdef{rig/fb16_5hz/rgbonly}{mid_lpips}{0.089}{}{1}
\resultdef{rig/fb16_5hz/rgbonly}{mid_mask_lpips}{0.081}{}{1}
\resultdef{rig/fb16_5hz/rgbonly}{mid_mask_psnr}{26.58}{}{1}
\resultdef{rig/fb16_5hz/rgbonly}{mid_mask_ssim}{0.798}{}{1}
\resultdef{rig/fb16_5hz/rgbonly}{mid_psnr}{31.33}{}{1}
\resultdef{rig/fb16_5hz/rgbonly}{mid_ssim}{0.911}{}{1}
\resultdef{rig/fb16_5hz/rgbonly}{n_dynamic}{91371}{}{1}
\resultdef{rig/fb16_5hz/rgbonly}{n_static}{127932}{}{1}
\resultdef{rig/fb16_5hz/rgbonly}{psnr}{31.33}{}{1}
\resultdef{rig/fb16_5hz/rgbonly}{ssim}{0.911}{}{1}
\resultdef{rig/fb16_5hz/rgbonly}{train_minutes}{13}{}{1}
\resultdef{rig/fb16_5hz/vfi_cbml}{cam_p1_psnr}{32.31}{}{1}
\resultdef{rig/fb16_5hz/vfi_cbml}{cam_p2_psnr}{30.64}{}{1}
\resultdef{rig/fb16_5hz/vfi_cbml}{cam_p3_psnr}{30.51}{}{1}
\resultdef{rig/fb16_5hz/vfi_cbml}{cam_p4_psnr}{32.29}{}{1}
\resultdef{rig/fb16_5hz/vfi_cbml}{lpips}{0.092}{}{1}
\resultdef{rig/fb16_5hz/vfi_cbml}{mask_lpips}{0.095}{}{1}
\resultdef{rig/fb16_5hz/vfi_cbml}{mask_psnr}{26.95}{}{1}
\resultdef{rig/fb16_5hz/vfi_cbml}{mask_ssim}{0.801}{}{1}
\resultdef{rig/fb16_5hz/vfi_cbml}{mid_lpips}{0.092}{}{1}
\resultdef{rig/fb16_5hz/vfi_cbml}{mid_mask_lpips}{0.095}{}{1}
\resultdef{rig/fb16_5hz/vfi_cbml}{mid_mask_psnr}{26.95}{}{1}
\resultdef{rig/fb16_5hz/vfi_cbml}{mid_mask_ssim}{0.801}{}{1}
\resultdef{rig/fb16_5hz/vfi_cbml}{mid_psnr}{31.44}{}{1}
\resultdef{rig/fb16_5hz/vfi_cbml}{mid_ssim}{0.909}{}{1}
\resultdef{rig/fb16_5hz/vfi_cbml}{psnr}{31.44}{}{1}
\resultdef{rig/fb16_5hz/vfi_cbml}{ssim}{0.909}{}{1}
\resultdef{rig/fb16_5hz/vfi_hold}{cam_p1_psnr}{31.04}{}{1}
\resultdef{rig/fb16_5hz/vfi_hold}{cam_p2_psnr}{30.30}{}{1}
\resultdef{rig/fb16_5hz/vfi_hold}{cam_p3_psnr}{29.93}{}{1}
\resultdef{rig/fb16_5hz/vfi_hold}{cam_p4_psnr}{31.59}{}{1}
\resultdef{rig/fb16_5hz/vfi_hold}{lpips}{0.034}{}{1}
\resultdef{rig/fb16_5hz/vfi_hold}{mask_lpips}{0.042}{}{1}
\resultdef{rig/fb16_5hz/vfi_hold}{mask_psnr}{26.38}{}{1}
\resultdef{rig/fb16_5hz/vfi_hold}{mask_ssim}{0.787}{}{1}
\resultdef{rig/fb16_5hz/vfi_hold}{mid_lpips}{0.034}{}{1}
\resultdef{rig/fb16_5hz/vfi_hold}{mid_mask_lpips}{0.042}{}{1}
\resultdef{rig/fb16_5hz/vfi_hold}{mid_mask_psnr}{26.38}{}{1}
\resultdef{rig/fb16_5hz/vfi_hold}{mid_mask_ssim}{0.787}{}{1}
\resultdef{rig/fb16_5hz/vfi_hold}{mid_psnr}{30.72}{}{1}
\resultdef{rig/fb16_5hz/vfi_hold}{mid_ssim}{0.889}{}{1}
\resultdef{rig/fb16_5hz/vfi_hold}{psnr}{30.72}{}{1}
\resultdef{rig/fb16_5hz/vfi_hold}{ssim}{0.889}{}{1}
\resultdef{rig/fb16_5hz/vfi_tl}{cam_p1_psnr}{34.22}{}{1}
\resultdef{rig/fb16_5hz/vfi_tl}{cam_p2_psnr}{33.87}{}{1}
\resultdef{rig/fb16_5hz/vfi_tl}{cam_p3_psnr}{34.13}{}{1}
\resultdef{rig/fb16_5hz/vfi_tl}{cam_p4_psnr}{35.17}{}{1}
\resultdef{rig/fb16_5hz/vfi_tl}{lpips}{0.033}{}{1}
\resultdef{rig/fb16_5hz/vfi_tl}{mask_lpips}{0.038}{}{1}
\resultdef{rig/fb16_5hz/vfi_tl}{mask_psnr}{30.60}{}{1}
\resultdef{rig/fb16_5hz/vfi_tl}{mask_ssim}{0.879}{}{1}
\resultdef{rig/fb16_5hz/vfi_tl}{mid_lpips}{0.033}{}{1}
\resultdef{rig/fb16_5hz/vfi_tl}{mid_mask_lpips}{0.038}{}{1}
\resultdef{rig/fb16_5hz/vfi_tl}{mid_mask_psnr}{30.60}{}{1}
\resultdef{rig/fb16_5hz/vfi_tl}{mid_mask_ssim}{0.879}{}{1}
\resultdef{rig/fb16_5hz/vfi_tl}{mid_psnr}{34.35}{}{1}
\resultdef{rig/fb16_5hz/vfi_tl}{mid_ssim}{0.922}{}{1}
\resultdef{rig/fb16_5hz/vfi_tl}{psnr}{34.35}{}{1}
\resultdef{rig/fb16_5hz/vfi_tl}{ssim}{0.922}{}{1}
\resultdef{rig/k21/4dgs}{cam_p1_psnr}{24.59}{}{1}
\resultdef{rig/k21/4dgs}{cam_p2_psnr}{25.84}{}{1}
\resultdef{rig/k21/4dgs}{cam_p3_psnr}{25.60}{}{1}
\resultdef{rig/k21/4dgs}{cam_p4_psnr}{25.36}{}{1}
\resultdef{rig/k21/4dgs}{lpips}{0.108}{}{1}
\resultdef{rig/k21/4dgs}{mask_lpips}{0.227}{}{1}
\resultdef{rig/k21/4dgs}{mask_psnr}{17.48}{}{1}
\resultdef{rig/k21/4dgs}{mask_ssim}{0.626}{}{1}
\resultdef{rig/k21/4dgs}{mid_lpips}{0.111}{}{1}
\resultdef{rig/k21/4dgs}{mid_mask_lpips}{0.238}{}{1}
\resultdef{rig/k21/4dgs}{mid_mask_psnr}{17.04}{}{1}
\resultdef{rig/k21/4dgs}{mid_mask_ssim}{0.613}{}{1}
\resultdef{rig/k21/4dgs}{mid_psnr}{24.95}{}{1}
\resultdef{rig/k21/4dgs}{mid_ssim}{0.904}{}{1}
\resultdef{rig/k21/4dgs}{psnr}{25.35}{}{1}
\resultdef{rig/k21/4dgs}{ssim}{0.906}{}{1}
\resultdef{rig/k21/4dgs}{train_minutes}{30}{}{1}
\resultdef{rig/k21/abl_RawSF}{cam_p1_psnr}{30.42}{}{1}
\resultdef{rig/k21/abl_RawSF}{cam_p2_psnr}{31.23}{}{1}
\resultdef{rig/k21/abl_RawSF}{cam_p3_psnr}{30.39}{}{1}
\resultdef{rig/k21/abl_RawSF}{cam_p4_psnr}{28.05}{}{1}
\resultdef{rig/k21/abl_RawSF}{iter_ms_p50}{32}{}{1}
\resultdef{rig/k21/abl_RawSF}{iter_ms_p95}{206}{}{1}
\resultdef{rig/k21/abl_RawSF}{lpips}{0.061}{}{1}
\resultdef{rig/k21/abl_RawSF}{mask_lpips}{0.148}{}{1}
\resultdef{rig/k21/abl_RawSF}{mask_psnr}{22.30}{}{1}
\resultdef{rig/k21/abl_RawSF}{mask_ssim}{0.754}{}{1}
\resultdef{rig/k21/abl_RawSF}{mid_lpips}{0.064}{}{1}
\resultdef{rig/k21/abl_RawSF}{mid_mask_lpips}{0.159}{}{1}
\resultdef{rig/k21/abl_RawSF}{mid_mask_psnr}{21.62}{}{1}
\resultdef{rig/k21/abl_RawSF}{mid_mask_ssim}{0.737}{}{1}
\resultdef{rig/k21/abl_RawSF}{mid_psnr}{29.46}{}{1}
\resultdef{rig/k21/abl_RawSF}{mid_ssim}{0.936}{}{1}
\resultdef{rig/k21/abl_RawSF}{n_dynamic}{20235}{}{1}
\resultdef{rig/k21/abl_RawSF}{n_static}{122669}{}{1}
\resultdef{rig/k21/abl_RawSF}{psnr}{30.02}{}{1}
\resultdef{rig/k21/abl_RawSF}{ssim}{0.938}{}{1}
\resultdef{rig/k21/abl_RawSF}{train_minutes}{43}{}{1}
\resultdef{rig/k21/abl_RawSL}{cam_p1_psnr}{30.64}{}{1}
\resultdef{rig/k21/abl_RawSL}{cam_p2_psnr}{31.30}{}{1}
\resultdef{rig/k21/abl_RawSL}{cam_p3_psnr}{30.50}{}{1}
\resultdef{rig/k21/abl_RawSL}{cam_p4_psnr}{28.79}{}{1}
\resultdef{rig/k21/abl_RawSL}{iter_ms_p50}{31}{}{1}
\resultdef{rig/k21/abl_RawSL}{iter_ms_p95}{326}{}{1}
\resultdef{rig/k21/abl_RawSL}{lpips}{0.056}{}{1}
\resultdef{rig/k21/abl_RawSL}{mask_lpips}{0.131}{}{1}
\resultdef{rig/k21/abl_RawSL}{mask_psnr}{22.60}{}{1}
\resultdef{rig/k21/abl_RawSL}{mask_ssim}{0.759}{}{1}
\resultdef{rig/k21/abl_RawSL}{mid_lpips}{0.059}{}{1}
\resultdef{rig/k21/abl_RawSL}{mid_mask_lpips}{0.144}{}{1}
\resultdef{rig/k21/abl_RawSL}{mid_mask_psnr}{21.89}{}{1}
\resultdef{rig/k21/abl_RawSL}{mid_mask_ssim}{0.741}{}{1}
\resultdef{rig/k21/abl_RawSL}{mid_psnr}{29.70}{}{1}
\resultdef{rig/k21/abl_RawSL}{mid_ssim}{0.937}{}{1}
\resultdef{rig/k21/abl_RawSL}{n_dynamic}{21232}{}{1}
\resultdef{rig/k21/abl_RawSL}{n_static}{121203}{}{1}
\resultdef{rig/k21/abl_RawSL}{psnr}{30.31}{}{1}
\resultdef{rig/k21/abl_RawSL}{ssim}{0.939}{}{1}
\resultdef{rig/k21/abl_RawSL}{train_minutes}{65}{}{1}
\resultdef{rig/k21/abl_SF}{cam_p1_psnr}{30.91}{}{1}
\resultdef{rig/k21/abl_SF}{cam_p2_psnr}{31.96}{}{1}
\resultdef{rig/k21/abl_SF}{cam_p3_psnr}{31.56}{}{1}
\resultdef{rig/k21/abl_SF}{cam_p4_psnr}{30.89}{}{1}
\resultdef{rig/k21/abl_SF}{iter_ms_p50}{35}{}{1}
\resultdef{rig/k21/abl_SF}{iter_ms_p95}{224}{}{1}
\resultdef{rig/k21/abl_SF}{lpips}{0.057}{}{1}
\resultdef{rig/k21/abl_SF}{mask_lpips}{0.132}{}{1}
\resultdef{rig/k21/abl_SF}{mask_psnr}{23.80}{}{1}
\resultdef{rig/k21/abl_SF}{mask_ssim}{0.787}{}{1}
\resultdef{rig/k21/abl_SF}{mid_lpips}{0.060}{}{1}
\resultdef{rig/k21/abl_SF}{mid_mask_lpips}{0.144}{}{1}
\resultdef{rig/k21/abl_SF}{mid_mask_psnr}{23.07}{}{1}
\resultdef{rig/k21/abl_SF}{mid_mask_ssim}{0.772}{}{1}
\resultdef{rig/k21/abl_SF}{mid_psnr}{30.73}{}{1}
\resultdef{rig/k21/abl_SF}{mid_ssim}{0.941}{}{1}
\resultdef{rig/k21/abl_SF}{n_dynamic}{22523}{}{1}
\resultdef{rig/k21/abl_SF}{n_static}{118492}{}{1}
\resultdef{rig/k21/abl_SF}{psnr}{31.33}{}{1}
\resultdef{rig/k21/abl_SF}{ssim}{0.943}{}{1}
\resultdef{rig/k21/abl_SF}{train_minutes}{46}{}{1}
\resultdef{rig/k21/abl_ctl}{cam_p1_psnr}{31.36}{}{1}
\resultdef{rig/k21/abl_ctl}{cam_p2_psnr}{32.49}{}{1}
\resultdef{rig/k21/abl_ctl}{cam_p3_psnr}{31.83}{}{1}
\resultdef{rig/k21/abl_ctl}{cam_p4_psnr}{31.18}{}{1}
\resultdef{rig/k21/abl_ctl}{iter_ms_p50}{28}{}{1}
\resultdef{rig/k21/abl_ctl}{iter_ms_p95}{313}{}{1}
\resultdef{rig/k21/abl_ctl}{lpips}{0.052}{}{1}
\resultdef{rig/k21/abl_ctl}{mask_lpips}{0.115}{}{1}
\resultdef{rig/k21/abl_ctl}{mask_psnr}{24.26}{}{1}
\resultdef{rig/k21/abl_ctl}{mask_ssim}{0.794}{}{1}
\resultdef{rig/k21/abl_ctl}{mid_lpips}{0.055}{}{1}
\resultdef{rig/k21/abl_ctl}{mid_mask_lpips}{0.126}{}{1}
\resultdef{rig/k21/abl_ctl}{mid_mask_psnr}{23.48}{}{1}
\resultdef{rig/k21/abl_ctl}{mid_mask_ssim}{0.778}{}{1}
\resultdef{rig/k21/abl_ctl}{mid_psnr}{31.09}{}{1}
\resultdef{rig/k21/abl_ctl}{mid_ssim}{0.942}{}{1}
\resultdef{rig/k21/abl_ctl}{n_dynamic}{21006}{}{1}
\resultdef{rig/k21/abl_ctl}{n_static}{117943}{}{1}
\resultdef{rig/k21/abl_ctl}{psnr}{31.71}{}{1}
\resultdef{rig/k21/abl_ctl}{ssim}{0.944}{}{1}
\resultdef{rig/k21/abl_ctl}{train_minutes}{61}{}{1}
\resultdef{rig/k21/def3dgs}{cam_p1_psnr}{27.11}{}{1}
\resultdef{rig/k21/def3dgs}{cam_p2_psnr}{28.09}{}{1}
\resultdef{rig/k21/def3dgs}{cam_p3_psnr}{27.79}{}{1}
\resultdef{rig/k21/def3dgs}{cam_p4_psnr}{27.79}{}{1}
\resultdef{rig/k21/def3dgs}{lpips}{0.067}{}{1}
\resultdef{rig/k21/def3dgs}{mask_lpips}{0.169}{}{1}
\resultdef{rig/k21/def3dgs}{mask_psnr}{19.75}{}{1}
\resultdef{rig/k21/def3dgs}{mask_ssim}{0.705}{}{1}
\resultdef{rig/k21/def3dgs}{mid_lpips}{0.070}{}{1}
\resultdef{rig/k21/def3dgs}{mid_mask_lpips}{0.182}{}{1}
\resultdef{rig/k21/def3dgs}{mid_mask_psnr}{19.00}{}{1}
\resultdef{rig/k21/def3dgs}{mid_mask_ssim}{0.684}{}{1}
\resultdef{rig/k21/def3dgs}{mid_psnr}{27.03}{}{1}
\resultdef{rig/k21/def3dgs}{mid_ssim}{0.928}{}{1}
\resultdef{rig/k21/def3dgs}{psnr}{27.70}{}{1}
\resultdef{rig/k21/def3dgs}{ssim}{0.931}{}{1}
\resultdef{rig/k21/def3dgs}{train_minutes}{15}{}{1}
\resultdef{rig/k21/ed3dgs}{cam_p1_psnr}{29.96}{}{1}
\resultdef{rig/k21/ed3dgs}{cam_p2_psnr}{31.50}{}{1}
\resultdef{rig/k21/ed3dgs}{cam_p3_psnr}{30.74}{}{1}
\resultdef{rig/k21/ed3dgs}{cam_p4_psnr}{29.97}{}{1}
\resultdef{rig/k21/ed3dgs}{iter_ms_p50}{69}{}{1}
\resultdef{rig/k21/ed3dgs}{iter_ms_p95}{125}{}{1}
\resultdef{rig/k21/ed3dgs}{lpips}{0.065}{}{1}
\resultdef{rig/k21/ed3dgs}{mask_lpips}{0.162}{}{1}
\resultdef{rig/k21/ed3dgs}{mask_psnr}{22.91}{}{1}
\resultdef{rig/k21/ed3dgs}{mask_ssim}{0.763}{}{1}
\resultdef{rig/k21/ed3dgs}{mid_lpips}{0.066}{}{1}
\resultdef{rig/k21/ed3dgs}{mid_mask_lpips}{0.168}{}{1}
\resultdef{rig/k21/ed3dgs}{mid_mask_psnr}{22.76}{}{1}
\resultdef{rig/k21/ed3dgs}{mid_mask_ssim}{0.757}{}{1}
\resultdef{rig/k21/ed3dgs}{mid_psnr}{30.44}{}{1}
\resultdef{rig/k21/ed3dgs}{mid_ssim}{0.938}{}{1}
\resultdef{rig/k21/ed3dgs}{n_dynamic}{23630}{}{1}
\resultdef{rig/k21/ed3dgs}{n_static}{200976}{}{1}
\resultdef{rig/k21/ed3dgs}{psnr}{30.54}{}{1}
\resultdef{rig/k21/ed3dgs}{ssim}{0.939}{}{1}
\resultdef{rig/k21/ed3dgs}{train_minutes}{49}{}{1}
\resultdef{rig/k21/ed3dgs_main}{cam_p1_psnr}{29.96}{}{1}
\resultdef{rig/k21/ed3dgs_main}{cam_p2_psnr}{31.50}{}{1}
\resultdef{rig/k21/ed3dgs_main}{cam_p3_psnr}{30.74}{}{1}
\resultdef{rig/k21/ed3dgs_main}{cam_p4_psnr}{29.97}{}{1}
\resultdef{rig/k21/ed3dgs_main}{iter_ms_p50}{69}{}{1}
\resultdef{rig/k21/ed3dgs_main}{iter_ms_p95}{125}{}{1}
\resultdef{rig/k21/ed3dgs_main}{lpips}{0.065}{}{1}
\resultdef{rig/k21/ed3dgs_main}{mask_lpips}{0.162}{}{1}
\resultdef{rig/k21/ed3dgs_main}{mask_psnr}{22.91}{}{1}
\resultdef{rig/k21/ed3dgs_main}{mask_ssim}{0.763}{}{1}
\resultdef{rig/k21/ed3dgs_main}{mid_lpips}{0.066}{}{1}
\resultdef{rig/k21/ed3dgs_main}{mid_mask_lpips}{0.168}{}{1}
\resultdef{rig/k21/ed3dgs_main}{mid_mask_psnr}{22.76}{}{1}
\resultdef{rig/k21/ed3dgs_main}{mid_mask_ssim}{0.757}{}{1}
\resultdef{rig/k21/ed3dgs_main}{mid_psnr}{30.44}{}{1}
\resultdef{rig/k21/ed3dgs_main}{mid_ssim}{0.938}{}{1}
\resultdef{rig/k21/ed3dgs_main}{n_dynamic}{23630}{}{1}
\resultdef{rig/k21/ed3dgs_main}{n_static}{200976}{}{1}
\resultdef{rig/k21/ed3dgs_main}{psnr}{30.54}{}{1}
\resultdef{rig/k21/ed3dgs_main}{ssim}{0.939}{}{1}
\resultdef{rig/k21/ed3dgs_main}{train_minutes}{49}{}{1}
\resultdef{rig/k21/edmcgs}{cam_p1_psnr}{27.25}{}{1}
\resultdef{rig/k21/edmcgs}{cam_p2_psnr}{28.05}{}{1}
\resultdef{rig/k21/edmcgs}{cam_p3_psnr}{27.82}{}{1}
\resultdef{rig/k21/edmcgs}{cam_p4_psnr}{27.61}{}{1}
\resultdef{rig/k21/edmcgs}{iter_ms_p50}{25}{}{1}
\resultdef{rig/k21/edmcgs}{iter_ms_p95}{97}{}{1}
\resultdef{rig/k21/edmcgs}{lpips}{0.115}{}{1}
\resultdef{rig/k21/edmcgs}{mask_lpips}{0.224}{}{1}
\resultdef{rig/k21/edmcgs}{mask_psnr}{19.91}{}{1}
\resultdef{rig/k21/edmcgs}{mask_ssim}{0.708}{}{1}
\resultdef{rig/k21/edmcgs}{mid_lpips}{0.116}{}{1}
\resultdef{rig/k21/edmcgs}{mid_mask_lpips}{0.229}{}{1}
\resultdef{rig/k21/edmcgs}{mid_mask_psnr}{19.51}{}{1}
\resultdef{rig/k21/edmcgs}{mid_mask_ssim}{0.695}{}{1}
\resultdef{rig/k21/edmcgs}{mid_psnr}{27.36}{}{1}
\resultdef{rig/k21/edmcgs}{mid_ssim}{0.915}{}{1}
\resultdef{rig/k21/edmcgs}{n_dynamic}{29455}{}{1}
\resultdef{rig/k21/edmcgs}{n_static}{0}{}{1}
\resultdef{rig/k21/edmcgs}{psnr}{27.68}{}{1}
\resultdef{rig/k21/edmcgs}{ssim}{0.917}{}{1}
\resultdef{rig/k21/edmcgs}{train_minutes}{24}{}{1}
\resultdef{rig/k21/event4dgs}{cam_p1_psnr}{29.20}{}{1}
\resultdef{rig/k21/event4dgs}{cam_p2_psnr}{30.69}{}{1}
\resultdef{rig/k21/event4dgs}{cam_p3_psnr}{29.80}{}{1}
\resultdef{rig/k21/event4dgs}{cam_p4_psnr}{29.09}{}{1}
\resultdef{rig/k21/event4dgs}{iter_ms_p50}{196}{}{1}
\resultdef{rig/k21/event4dgs}{iter_ms_p95}{230}{}{1}
\resultdef{rig/k21/event4dgs}{lpips}{0.070}{}{1}
\resultdef{rig/k21/event4dgs}{mask_lpips}{0.183}{}{1}
\resultdef{rig/k21/event4dgs}{mask_psnr}{21.96}{}{1}
\resultdef{rig/k21/event4dgs}{mask_ssim}{0.738}{}{1}
\resultdef{rig/k21/event4dgs}{mid_lpips}{0.071}{}{1}
\resultdef{rig/k21/event4dgs}{mid_mask_lpips}{0.187}{}{1}
\resultdef{rig/k21/event4dgs}{mid_mask_psnr}{21.81}{}{1}
\resultdef{rig/k21/event4dgs}{mid_mask_ssim}{0.734}{}{1}
\resultdef{rig/k21/event4dgs}{mid_psnr}{29.61}{}{1}
\resultdef{rig/k21/event4dgs}{mid_ssim}{0.935}{}{1}
\resultdef{rig/k21/event4dgs}{n_dynamic}{0}{}{1}
\resultdef{rig/k21/event4dgs}{n_static}{225688}{}{1}
\resultdef{rig/k21/event4dgs}{psnr}{29.70}{}{1}
\resultdef{rig/k21/event4dgs}{ssim}{0.935}{}{1}
\resultdef{rig/k21/event4dgs}{train_minutes}{83}{}{1}
\resultdef{rig/k21/ours}{cam_p1_psnr}{30.87}{}{1}
\resultdef{rig/k21/ours}{cam_p2_psnr}{32.00}{}{1}
\resultdef{rig/k21/ours}{cam_p3_psnr}{30.77}{}{1}
\resultdef{rig/k21/ours}{cam_p4_psnr}{30.72}{}{1}
\resultdef{rig/k21/ours}{iter_ms_p50}{44}{}{1}
\resultdef{rig/k21/ours}{iter_ms_p95}{465}{}{1}
\resultdef{rig/k21/ours}{lpips}{0.064}{}{1}
\resultdef{rig/k21/ours}{mask_lpips}{0.147}{}{1}
\resultdef{rig/k21/ours}{mask_psnr}{23.62}{}{1}
\resultdef{rig/k21/ours}{mask_ssim}{0.779}{}{1}
\resultdef{rig/k21/ours}{mid_lpips}{0.066}{}{1}
\resultdef{rig/k21/ours}{mid_mask_lpips}{0.154}{}{1}
\resultdef{rig/k21/ours}{mid_mask_psnr}{23.34}{}{1}
\resultdef{rig/k21/ours}{mid_mask_ssim}{0.774}{}{1}
\resultdef{rig/k21/ours}{mid_psnr}{30.90}{}{1}
\resultdef{rig/k21/ours}{mid_ssim}{0.939}{}{1}
\resultdef{rig/k21/ours}{n_dynamic}{7947}{}{1}
\resultdef{rig/k21/ours}{n_static}{75440}{}{1}
\resultdef{rig/k21/ours}{psnr}{31.09}{}{1}
\resultdef{rig/k21/ours}{ssim}{0.940}{}{1}
\resultdef{rig/k21/ours}{train_minutes}{75}{}{1}
\resultdef{rig/k21/ours_S1}{cam_p1_psnr}{31.23}{}{1}
\resultdef{rig/k21/ours_S1}{cam_p2_psnr}{32.47}{}{1}
\resultdef{rig/k21/ours_S1}{cam_p3_psnr}{31.74}{}{1}
\resultdef{rig/k21/ours_S1}{cam_p4_psnr}{31.05}{}{1}
\resultdef{rig/k21/ours_S1}{iter_ms_p50}{30}{}{1}
\resultdef{rig/k21/ours_S1}{iter_ms_p95}{322}{}{1}
\resultdef{rig/k21/ours_S1}{lpips}{0.052}{}{1}
\resultdef{rig/k21/ours_S1}{mask_lpips}{0.116}{}{1}
\resultdef{rig/k21/ours_S1}{mask_psnr}{24.15}{}{1}
\resultdef{rig/k21/ours_S1}{mask_ssim}{0.792}{}{1}
\resultdef{rig/k21/ours_S1}{mid_lpips}{0.055}{}{1}
\resultdef{rig/k21/ours_S1}{mid_mask_lpips}{0.128}{}{1}
\resultdef{rig/k21/ours_S1}{mid_mask_psnr}{23.41}{}{1}
\resultdef{rig/k21/ours_S1}{mid_mask_ssim}{0.776}{}{1}
\resultdef{rig/k21/ours_S1}{mid_psnr}{31.03}{}{1}
\resultdef{rig/k21/ours_S1}{mid_ssim}{0.942}{}{1}
\resultdef{rig/k21/ours_S1}{n_dynamic}{25025}{}{1}
\resultdef{rig/k21/ours_S1}{n_static}{116246}{}{1}
\resultdef{rig/k21/ours_S1}{psnr}{31.62}{}{1}
\resultdef{rig/k21/ours_S1}{ssim}{0.944}{}{1}
\resultdef{rig/k21/ours_S1}{train_minutes}{66}{}{1}
\resultdef{rig/k21/rgbonly}{cam_p1_psnr}{26.30}{}{1}
\resultdef{rig/k21/rgbonly}{cam_p2_psnr}{27.18}{}{1}
\resultdef{rig/k21/rgbonly}{cam_p3_psnr}{27.10}{}{1}
\resultdef{rig/k21/rgbonly}{cam_p4_psnr}{27.27}{}{1}
\resultdef{rig/k21/rgbonly}{iter_ms_p50}{26}{}{1}
\resultdef{rig/k21/rgbonly}{iter_ms_p95}{67}{}{1}
\resultdef{rig/k21/rgbonly}{lpips}{0.064}{}{1}
\resultdef{rig/k21/rgbonly}{mask_lpips}{0.155}{}{1}
\resultdef{rig/k21/rgbonly}{mask_psnr}{19.05}{}{1}
\resultdef{rig/k21/rgbonly}{mask_ssim}{0.654}{}{1}
\resultdef{rig/k21/rgbonly}{mid_lpips}{0.068}{}{1}
\resultdef{rig/k21/rgbonly}{mid_mask_lpips}{0.172}{}{1}
\resultdef{rig/k21/rgbonly}{mid_mask_psnr}{18.50}{}{1}
\resultdef{rig/k21/rgbonly}{mid_mask_ssim}{0.638}{}{1}
\resultdef{rig/k21/rgbonly}{mid_psnr}{26.49}{}{1}
\resultdef{rig/k21/rgbonly}{mid_ssim}{0.919}{}{1}
\resultdef{rig/k21/rgbonly}{n_dynamic}{20472}{}{1}
\resultdef{rig/k21/rgbonly}{n_static}{120638}{}{1}
\resultdef{rig/k21/rgbonly}{psnr}{26.96}{}{1}
\resultdef{rig/k21/rgbonly}{ssim}{0.920}{}{1}
\resultdef{rig/k21/rgbonly}{train_minutes}{16}{}{1}
\resultdef{rig/k21/vfi_cbml}{cam_p1_psnr}{31.72}{}{1}
\resultdef{rig/k21/vfi_cbml}{cam_p2_psnr}{32.53}{}{1}
\resultdef{rig/k21/vfi_cbml}{cam_p3_psnr}{31.73}{}{1}
\resultdef{rig/k21/vfi_cbml}{cam_p4_psnr}{31.86}{}{1}
\resultdef{rig/k21/vfi_cbml}{lpips}{0.048}{}{1}
\resultdef{rig/k21/vfi_cbml}{mask_lpips}{0.092}{}{1}
\resultdef{rig/k21/vfi_cbml}{mask_psnr}{24.72}{}{1}
\resultdef{rig/k21/vfi_cbml}{mask_ssim}{0.829}{}{1}
\resultdef{rig/k21/vfi_cbml}{mid_lpips}{0.051}{}{1}
\resultdef{rig/k21/vfi_cbml}{mid_mask_lpips}{0.100}{}{1}
\resultdef{rig/k21/vfi_cbml}{mid_mask_psnr}{24.27}{}{1}
\resultdef{rig/k21/vfi_cbml}{mid_mask_ssim}{0.819}{}{1}
\resultdef{rig/k21/vfi_cbml}{mid_psnr}{31.62}{}{1}
\resultdef{rig/k21/vfi_cbml}{mid_ssim}{0.943}{}{1}
\resultdef{rig/k21/vfi_cbml}{psnr}{31.96}{}{1}
\resultdef{rig/k21/vfi_cbml}{ssim}{0.944}{}{1}
\resultdef{rig/k21/vfi_hold}{cam_p1_psnr}{25.28}{}{1}
\resultdef{rig/k21/vfi_hold}{cam_p2_psnr}{26.33}{}{1}
\resultdef{rig/k21/vfi_hold}{cam_p3_psnr}{26.22}{}{1}
\resultdef{rig/k21/vfi_hold}{cam_p4_psnr}{26.33}{}{1}
\resultdef{rig/k21/vfi_hold}{lpips}{0.048}{}{1}
\resultdef{rig/k21/vfi_hold}{mask_lpips}{0.150}{}{1}
\resultdef{rig/k21/vfi_hold}{mask_psnr}{18.25}{}{1}
\resultdef{rig/k21/vfi_hold}{mask_ssim}{0.651}{}{1}
\resultdef{rig/k21/vfi_hold}{mid_lpips}{0.051}{}{1}
\resultdef{rig/k21/vfi_hold}{mid_mask_lpips}{0.161}{}{1}
\resultdef{rig/k21/vfi_hold}{mid_mask_psnr}{17.57}{}{1}
\resultdef{rig/k21/vfi_hold}{mid_mask_ssim}{0.629}{}{1}
\resultdef{rig/k21/vfi_hold}{mid_psnr}{25.48}{}{1}
\resultdef{rig/k21/vfi_hold}{mid_ssim}{0.903}{}{1}
\resultdef{rig/k21/vfi_hold}{psnr}{26.04}{}{1}
\resultdef{rig/k21/vfi_hold}{ssim}{0.906}{}{1}
\resultdef{rig/k21/vfi_tl}{cam_p1_psnr}{31.29}{}{1}
\resultdef{rig/k21/vfi_tl}{cam_p2_psnr}{32.23}{}{1}
\resultdef{rig/k21/vfi_tl}{cam_p3_psnr}{31.48}{}{1}
\resultdef{rig/k21/vfi_tl}{cam_p4_psnr}{31.55}{}{1}
\resultdef{rig/k21/vfi_tl}{lpips}{0.032}{}{1}
\resultdef{rig/k21/vfi_tl}{mask_lpips}{0.088}{}{1}
\resultdef{rig/k21/vfi_tl}{mask_psnr}{24.35}{}{1}
\resultdef{rig/k21/vfi_tl}{mask_ssim}{0.791}{}{1}
\resultdef{rig/k21/vfi_tl}{mid_lpips}{0.034}{}{1}
\resultdef{rig/k21/vfi_tl}{mid_mask_lpips}{0.094}{}{1}
\resultdef{rig/k21/vfi_tl}{mid_mask_psnr}{24.04}{}{1}
\resultdef{rig/k21/vfi_tl}{mid_mask_ssim}{0.782}{}{1}
\resultdef{rig/k21/vfi_tl}{mid_psnr}{31.43}{}{1}
\resultdef{rig/k21/vfi_tl}{mid_ssim}{0.932}{}{1}
\resultdef{rig/k21/vfi_tl}{psnr}{31.64}{}{1}
\resultdef{rig/k21/vfi_tl}{ssim}{0.933}{}{1}
\resultdef{rig/k21_5hz/4dgs}{cam_p1_psnr}{26.46}{}{1}
\resultdef{rig/k21_5hz/4dgs}{cam_p2_psnr}{27.67}{}{1}
\resultdef{rig/k21_5hz/4dgs}{cam_p3_psnr}{27.49}{}{1}
\resultdef{rig/k21_5hz/4dgs}{cam_p4_psnr}{27.54}{}{1}
\resultdef{rig/k21_5hz/4dgs}{lpips}{0.097}{}{1}
\resultdef{rig/k21_5hz/4dgs}{mask_lpips}{0.186}{}{1}
\resultdef{rig/k21_5hz/4dgs}{mask_psnr}{19.45}{}{1}
\resultdef{rig/k21_5hz/4dgs}{mask_ssim}{0.697}{}{1}
\resultdef{rig/k21_5hz/4dgs}{mid_lpips}{0.097}{}{1}
\resultdef{rig/k21_5hz/4dgs}{mid_mask_lpips}{0.186}{}{1}
\resultdef{rig/k21_5hz/4dgs}{mid_mask_psnr}{19.45}{}{1}
\resultdef{rig/k21_5hz/4dgs}{mid_mask_ssim}{0.697}{}{1}
\resultdef{rig/k21_5hz/4dgs}{mid_psnr}{27.29}{}{1}
\resultdef{rig/k21_5hz/4dgs}{mid_ssim}{0.919}{}{1}
\resultdef{rig/k21_5hz/4dgs}{psnr}{27.29}{}{1}
\resultdef{rig/k21_5hz/4dgs}{ssim}{0.919}{}{1}
\resultdef{rig/k21_5hz/4dgs}{train_minutes}{36}{}{1}
\resultdef{rig/k21_5hz/def3dgs}{cam_p1_psnr}{27.88}{}{1}
\resultdef{rig/k21_5hz/def3dgs}{cam_p2_psnr}{29.02}{}{1}
\resultdef{rig/k21_5hz/def3dgs}{cam_p3_psnr}{28.70}{}{1}
\resultdef{rig/k21_5hz/def3dgs}{cam_p4_psnr}{28.92}{}{1}
\resultdef{rig/k21_5hz/def3dgs}{lpips}{0.063}{}{1}
\resultdef{rig/k21_5hz/def3dgs}{mask_lpips}{0.151}{}{1}
\resultdef{rig/k21_5hz/def3dgs}{mask_psnr}{20.78}{}{1}
\resultdef{rig/k21_5hz/def3dgs}{mask_ssim}{0.751}{}{1}
\resultdef{rig/k21_5hz/def3dgs}{mid_lpips}{0.063}{}{1}
\resultdef{rig/k21_5hz/def3dgs}{mid_mask_lpips}{0.151}{}{1}
\resultdef{rig/k21_5hz/def3dgs}{mid_mask_psnr}{20.78}{}{1}
\resultdef{rig/k21_5hz/def3dgs}{mid_mask_ssim}{0.751}{}{1}
\resultdef{rig/k21_5hz/def3dgs}{mid_psnr}{28.63}{}{1}
\resultdef{rig/k21_5hz/def3dgs}{mid_ssim}{0.938}{}{1}
\resultdef{rig/k21_5hz/def3dgs}{psnr}{28.63}{}{1}
\resultdef{rig/k21_5hz/def3dgs}{ssim}{0.938}{}{1}
\resultdef{rig/k21_5hz/def3dgs}{train_minutes}{13}{}{1}
\resultdef{rig/k21_5hz/ed3dgs}{cam_p1_psnr}{31.02}{}{1}
\resultdef{rig/k21_5hz/ed3dgs}{cam_p2_psnr}{32.32}{}{1}
\resultdef{rig/k21_5hz/ed3dgs}{cam_p3_psnr}{31.70}{}{1}
\resultdef{rig/k21_5hz/ed3dgs}{cam_p4_psnr}{30.91}{}{1}
\resultdef{rig/k21_5hz/ed3dgs}{iter_ms_p50}{63}{}{1}
\resultdef{rig/k21_5hz/ed3dgs}{iter_ms_p95}{88}{}{1}
\resultdef{rig/k21_5hz/ed3dgs}{lpips}{0.062}{}{1}
\resultdef{rig/k21_5hz/ed3dgs}{mask_lpips}{0.148}{}{1}
\resultdef{rig/k21_5hz/ed3dgs}{mask_psnr}{23.93}{}{1}
\resultdef{rig/k21_5hz/ed3dgs}{mask_ssim}{0.791}{}{1}
\resultdef{rig/k21_5hz/ed3dgs}{mid_lpips}{0.062}{}{1}
\resultdef{rig/k21_5hz/ed3dgs}{mid_mask_lpips}{0.148}{}{1}
\resultdef{rig/k21_5hz/ed3dgs}{mid_mask_psnr}{23.93}{}{1}
\resultdef{rig/k21_5hz/ed3dgs}{mid_mask_ssim}{0.791}{}{1}
\resultdef{rig/k21_5hz/ed3dgs}{mid_psnr}{31.49}{}{1}
\resultdef{rig/k21_5hz/ed3dgs}{mid_ssim}{0.944}{}{1}
\resultdef{rig/k21_5hz/ed3dgs}{n_dynamic}{24903}{}{1}
\resultdef{rig/k21_5hz/ed3dgs}{n_static}{212198}{}{1}
\resultdef{rig/k21_5hz/ed3dgs}{psnr}{31.49}{}{1}
\resultdef{rig/k21_5hz/ed3dgs}{ssim}{0.944}{}{1}
\resultdef{rig/k21_5hz/ed3dgs}{train_minutes}{30}{}{1}
\resultdef{rig/k21_5hz/ed3dgs_main}{cam_p1_psnr}{31.02}{}{1}
\resultdef{rig/k21_5hz/ed3dgs_main}{cam_p2_psnr}{32.32}{}{1}
\resultdef{rig/k21_5hz/ed3dgs_main}{cam_p3_psnr}{31.70}{}{1}
\resultdef{rig/k21_5hz/ed3dgs_main}{cam_p4_psnr}{30.91}{}{1}
\resultdef{rig/k21_5hz/ed3dgs_main}{iter_ms_p50}{63}{}{1}
\resultdef{rig/k21_5hz/ed3dgs_main}{iter_ms_p95}{88}{}{1}
\resultdef{rig/k21_5hz/ed3dgs_main}{lpips}{0.062}{}{1}
\resultdef{rig/k21_5hz/ed3dgs_main}{mask_lpips}{0.148}{}{1}
\resultdef{rig/k21_5hz/ed3dgs_main}{mask_psnr}{23.93}{}{1}
\resultdef{rig/k21_5hz/ed3dgs_main}{mask_ssim}{0.791}{}{1}
\resultdef{rig/k21_5hz/ed3dgs_main}{mid_lpips}{0.062}{}{1}
\resultdef{rig/k21_5hz/ed3dgs_main}{mid_mask_lpips}{0.148}{}{1}
\resultdef{rig/k21_5hz/ed3dgs_main}{mid_mask_psnr}{23.93}{}{1}
\resultdef{rig/k21_5hz/ed3dgs_main}{mid_mask_ssim}{0.791}{}{1}
\resultdef{rig/k21_5hz/ed3dgs_main}{mid_psnr}{31.49}{}{1}
\resultdef{rig/k21_5hz/ed3dgs_main}{mid_ssim}{0.944}{}{1}
\resultdef{rig/k21_5hz/ed3dgs_main}{n_dynamic}{24903}{}{1}
\resultdef{rig/k21_5hz/ed3dgs_main}{n_static}{212198}{}{1}
\resultdef{rig/k21_5hz/ed3dgs_main}{psnr}{31.49}{}{1}
\resultdef{rig/k21_5hz/ed3dgs_main}{ssim}{0.944}{}{1}
\resultdef{rig/k21_5hz/ed3dgs_main}{train_minutes}{30}{}{1}
\resultdef{rig/k21_5hz/edmcgs}{cam_p1_psnr}{27.63}{}{1}
\resultdef{rig/k21_5hz/edmcgs}{cam_p2_psnr}{28.79}{}{1}
\resultdef{rig/k21_5hz/edmcgs}{cam_p3_psnr}{28.30}{}{1}
\resultdef{rig/k21_5hz/edmcgs}{cam_p4_psnr}{27.88}{}{1}
\resultdef{rig/k21_5hz/edmcgs}{iter_ms_p50}{28}{}{1}
\resultdef{rig/k21_5hz/edmcgs}{iter_ms_p95}{89}{}{1}
\resultdef{rig/k21_5hz/edmcgs}{lpips}{0.114}{}{1}
\resultdef{rig/k21_5hz/edmcgs}{mask_lpips}{0.224}{}{1}
\resultdef{rig/k21_5hz/edmcgs}{mask_psnr}{20.41}{}{1}
\resultdef{rig/k21_5hz/edmcgs}{mask_ssim}{0.733}{}{1}
\resultdef{rig/k21_5hz/edmcgs}{mid_lpips}{0.114}{}{1}
\resultdef{rig/k21_5hz/edmcgs}{mid_mask_lpips}{0.224}{}{1}
\resultdef{rig/k21_5hz/edmcgs}{mid_mask_psnr}{20.41}{}{1}
\resultdef{rig/k21_5hz/edmcgs}{mid_mask_ssim}{0.733}{}{1}
\resultdef{rig/k21_5hz/edmcgs}{mid_psnr}{28.15}{}{1}
\resultdef{rig/k21_5hz/edmcgs}{mid_ssim}{0.921}{}{1}
\resultdef{rig/k21_5hz/edmcgs}{n_dynamic}{27359}{}{1}
\resultdef{rig/k21_5hz/edmcgs}{n_static}{0}{}{1}
\resultdef{rig/k21_5hz/edmcgs}{psnr}{28.15}{}{1}
\resultdef{rig/k21_5hz/edmcgs}{ssim}{0.921}{}{1}
\resultdef{rig/k21_5hz/edmcgs}{train_minutes}{29}{}{1}
\resultdef{rig/k21_5hz/event4dgs}{cam_p1_psnr}{30.22}{}{1}
\resultdef{rig/k21_5hz/event4dgs}{cam_p2_psnr}{31.57}{}{1}
\resultdef{rig/k21_5hz/event4dgs}{cam_p3_psnr}{30.67}{}{1}
\resultdef{rig/k21_5hz/event4dgs}{cam_p4_psnr}{30.17}{}{1}
\resultdef{rig/k21_5hz/event4dgs}{iter_ms_p50}{337}{}{1}
\resultdef{rig/k21_5hz/event4dgs}{iter_ms_p95}{389}{}{1}
\resultdef{rig/k21_5hz/event4dgs}{lpips}{0.067}{}{1}
\resultdef{rig/k21_5hz/event4dgs}{mask_lpips}{0.170}{}{1}
\resultdef{rig/k21_5hz/event4dgs}{mask_psnr}{23.07}{}{1}
\resultdef{rig/k21_5hz/event4dgs}{mask_ssim}{0.767}{}{1}
\resultdef{rig/k21_5hz/event4dgs}{mid_lpips}{0.067}{}{1}
\resultdef{rig/k21_5hz/event4dgs}{mid_mask_lpips}{0.170}{}{1}
\resultdef{rig/k21_5hz/event4dgs}{mid_mask_psnr}{23.07}{}{1}
\resultdef{rig/k21_5hz/event4dgs}{mid_mask_ssim}{0.767}{}{1}
\resultdef{rig/k21_5hz/event4dgs}{mid_psnr}{30.66}{}{1}
\resultdef{rig/k21_5hz/event4dgs}{mid_ssim}{0.940}{}{1}
\resultdef{rig/k21_5hz/event4dgs}{n_dynamic}{0}{}{1}
\resultdef{rig/k21_5hz/event4dgs}{n_static}{225762}{}{1}
\resultdef{rig/k21_5hz/event4dgs}{psnr}{30.66}{}{1}
\resultdef{rig/k21_5hz/event4dgs}{ssim}{0.940}{}{1}
\resultdef{rig/k21_5hz/event4dgs}{train_minutes}{138}{}{1}
\resultdef{rig/k21_5hz/ours_S1}{cam_p1_psnr}{32.62}{}{1}
\resultdef{rig/k21_5hz/ours_S1}{cam_p2_psnr}{33.69}{}{1}
\resultdef{rig/k21_5hz/ours_S1}{cam_p3_psnr}{33.01}{}{1}
\resultdef{rig/k21_5hz/ours_S1}{cam_p4_psnr}{32.36}{}{1}
\resultdef{rig/k21_5hz/ours_S1}{iter_ms_p50}{19}{}{1}
\resultdef{rig/k21_5hz/ours_S1}{iter_ms_p95}{283}{}{1}
\resultdef{rig/k21_5hz/ours_S1}{lpips}{0.050}{}{1}
\resultdef{rig/k21_5hz/ours_S1}{mask_lpips}{0.106}{}{1}
\resultdef{rig/k21_5hz/ours_S1}{mask_psnr}{25.71}{}{1}
\resultdef{rig/k21_5hz/ours_S1}{mask_ssim}{0.830}{}{1}
\resultdef{rig/k21_5hz/ours_S1}{mid_lpips}{0.050}{}{1}
\resultdef{rig/k21_5hz/ours_S1}{mid_mask_lpips}{0.106}{}{1}
\resultdef{rig/k21_5hz/ours_S1}{mid_mask_psnr}{25.71}{}{1}
\resultdef{rig/k21_5hz/ours_S1}{mid_mask_ssim}{0.830}{}{1}
\resultdef{rig/k21_5hz/ours_S1}{mid_psnr}{32.92}{}{1}
\resultdef{rig/k21_5hz/ours_S1}{mid_ssim}{0.950}{}{1}
\resultdef{rig/k21_5hz/ours_S1}{n_dynamic}{19270}{}{1}
\resultdef{rig/k21_5hz/ours_S1}{n_static}{130329}{}{1}
\resultdef{rig/k21_5hz/ours_S1}{psnr}{32.92}{}{1}
\resultdef{rig/k21_5hz/ours_S1}{ssim}{0.950}{}{1}
\resultdef{rig/k21_5hz/ours_S1}{train_minutes}{52}{}{1}
\resultdef{rig/k21_5hz/rgbonly}{cam_p1_psnr}{29.64}{}{1}
\resultdef{rig/k21_5hz/rgbonly}{cam_p2_psnr}{30.70}{}{1}
\resultdef{rig/k21_5hz/rgbonly}{cam_p3_psnr}{30.16}{}{1}
\resultdef{rig/k21_5hz/rgbonly}{cam_p4_psnr}{30.25}{}{1}
\resultdef{rig/k21_5hz/rgbonly}{iter_ms_p50}{18}{}{1}
\resultdef{rig/k21_5hz/rgbonly}{iter_ms_p95}{20}{}{1}
\resultdef{rig/k21_5hz/rgbonly}{lpips}{0.051}{}{1}
\resultdef{rig/k21_5hz/rgbonly}{mask_lpips}{0.108}{}{1}
\resultdef{rig/k21_5hz/rgbonly}{mask_psnr}{22.49}{}{1}
\resultdef{rig/k21_5hz/rgbonly}{mask_ssim}{0.767}{}{1}
\resultdef{rig/k21_5hz/rgbonly}{mid_lpips}{0.051}{}{1}
\resultdef{rig/k21_5hz/rgbonly}{mid_mask_lpips}{0.108}{}{1}
\resultdef{rig/k21_5hz/rgbonly}{mid_mask_psnr}{22.49}{}{1}
\resultdef{rig/k21_5hz/rgbonly}{mid_mask_ssim}{0.767}{}{1}
\resultdef{rig/k21_5hz/rgbonly}{mid_psnr}{30.19}{}{1}
\resultdef{rig/k21_5hz/rgbonly}{mid_ssim}{0.941}{}{1}
\resultdef{rig/k21_5hz/rgbonly}{n_dynamic}{24722}{}{1}
\resultdef{rig/k21_5hz/rgbonly}{n_static}{120501}{}{1}
\resultdef{rig/k21_5hz/rgbonly}{psnr}{30.19}{}{1}
\resultdef{rig/k21_5hz/rgbonly}{ssim}{0.941}{}{1}
\resultdef{rig/k21_5hz/rgbonly}{train_minutes}{9}{}{1}
\resultdef{rig/k21_5hz/vfi_cbml}{cam_p1_psnr}{32.97}{}{1}
\resultdef{rig/k21_5hz/vfi_cbml}{cam_p2_psnr}{34.33}{}{1}
\resultdef{rig/k21_5hz/vfi_cbml}{cam_p3_psnr}{33.45}{}{1}
\resultdef{rig/k21_5hz/vfi_cbml}{cam_p4_psnr}{32.60}{}{1}
\resultdef{rig/k21_5hz/vfi_cbml}{lpips}{0.042}{}{1}
\resultdef{rig/k21_5hz/vfi_cbml}{mask_lpips}{0.074}{}{1}
\resultdef{rig/k21_5hz/vfi_cbml}{mask_psnr}{26.48}{}{1}
\resultdef{rig/k21_5hz/vfi_cbml}{mask_ssim}{0.854}{}{1}
\resultdef{rig/k21_5hz/vfi_cbml}{mid_lpips}{0.042}{}{1}
\resultdef{rig/k21_5hz/vfi_cbml}{mid_mask_lpips}{0.074}{}{1}
\resultdef{rig/k21_5hz/vfi_cbml}{mid_mask_psnr}{26.48}{}{1}
\resultdef{rig/k21_5hz/vfi_cbml}{mid_mask_ssim}{0.854}{}{1}
\resultdef{rig/k21_5hz/vfi_cbml}{mid_psnr}{33.34}{}{1}
\resultdef{rig/k21_5hz/vfi_cbml}{mid_ssim}{0.950}{}{1}
\resultdef{rig/k21_5hz/vfi_cbml}{psnr}{33.34}{}{1}
\resultdef{rig/k21_5hz/vfi_cbml}{ssim}{0.950}{}{1}
\resultdef{rig/k21_5hz/vfi_hold}{cam_p1_psnr}{26.61}{}{1}
\resultdef{rig/k21_5hz/vfi_hold}{cam_p2_psnr}{27.83}{}{1}
\resultdef{rig/k21_5hz/vfi_hold}{cam_p3_psnr}{27.68}{}{1}
\resultdef{rig/k21_5hz/vfi_hold}{cam_p4_psnr}{27.67}{}{1}
\resultdef{rig/k21_5hz/vfi_hold}{lpips}{0.037}{}{1}
\resultdef{rig/k21_5hz/vfi_hold}{mask_lpips}{0.108}{}{1}
\resultdef{rig/k21_5hz/vfi_hold}{mask_psnr}{19.74}{}{1}
\resultdef{rig/k21_5hz/vfi_hold}{mask_ssim}{0.695}{}{1}
\resultdef{rig/k21_5hz/vfi_hold}{mid_lpips}{0.037}{}{1}
\resultdef{rig/k21_5hz/vfi_hold}{mid_mask_lpips}{0.108}{}{1}
\resultdef{rig/k21_5hz/vfi_hold}{mid_mask_psnr}{19.74}{}{1}
\resultdef{rig/k21_5hz/vfi_hold}{mid_mask_ssim}{0.695}{}{1}
\resultdef{rig/k21_5hz/vfi_hold}{mid_psnr}{27.45}{}{1}
\resultdef{rig/k21_5hz/vfi_hold}{mid_ssim}{0.913}{}{1}
\resultdef{rig/k21_5hz/vfi_hold}{psnr}{27.45}{}{1}
\resultdef{rig/k21_5hz/vfi_hold}{ssim}{0.913}{}{1}
\resultdef{rig/k21_5hz/vfi_tl}{cam_p1_psnr}{32.82}{}{1}
\resultdef{rig/k21_5hz/vfi_tl}{cam_p2_psnr}{34.14}{}{1}
\resultdef{rig/k21_5hz/vfi_tl}{cam_p3_psnr}{33.70}{}{1}
\resultdef{rig/k21_5hz/vfi_tl}{cam_p4_psnr}{32.16}{}{1}
\resultdef{rig/k21_5hz/vfi_tl}{lpips}{0.025}{}{1}
\resultdef{rig/k21_5hz/vfi_tl}{mask_lpips}{0.064}{}{1}
\resultdef{rig/k21_5hz/vfi_tl}{mask_psnr}{26.45}{}{1}
\resultdef{rig/k21_5hz/vfi_tl}{mask_ssim}{0.831}{}{1}
\resultdef{rig/k21_5hz/vfi_tl}{mid_lpips}{0.025}{}{1}
\resultdef{rig/k21_5hz/vfi_tl}{mid_mask_lpips}{0.064}{}{1}
\resultdef{rig/k21_5hz/vfi_tl}{mid_mask_psnr}{26.45}{}{1}
\resultdef{rig/k21_5hz/vfi_tl}{mid_mask_ssim}{0.831}{}{1}
\resultdef{rig/k21_5hz/vfi_tl}{mid_psnr}{33.21}{}{1}
\resultdef{rig/k21_5hz/vfi_tl}{mid_ssim}{0.940}{}{1}
\resultdef{rig/k21_5hz/vfi_tl}{psnr}{33.21}{}{1}
\resultdef{rig/k21_5hz/vfi_tl}{ssim}{0.940}{}{1}
\resultdef{rig/o58_5hz/4dgs}{cam_p1_psnr}{33.00}{}{1}
\resultdef{rig/o58_5hz/4dgs}{cam_p2_psnr}{34.45}{}{1}
\resultdef{rig/o58_5hz/4dgs}{cam_p3_psnr}{33.64}{}{1}
\resultdef{rig/o58_5hz/4dgs}{cam_p4_psnr}{33.04}{}{1}
\resultdef{rig/o58_5hz/4dgs}{lpips}{0.063}{}{1}
\resultdef{rig/o58_5hz/4dgs}{mask_lpips}{0.091}{}{1}
\resultdef{rig/o58_5hz/4dgs}{mask_psnr}{25.59}{}{1}
\resultdef{rig/o58_5hz/4dgs}{mask_ssim}{0.791}{}{1}
\resultdef{rig/o58_5hz/4dgs}{mid_lpips}{0.063}{}{1}
\resultdef{rig/o58_5hz/4dgs}{mid_mask_lpips}{0.091}{}{1}
\resultdef{rig/o58_5hz/4dgs}{mid_mask_psnr}{25.59}{}{1}
\resultdef{rig/o58_5hz/4dgs}{mid_mask_ssim}{0.791}{}{1}
\resultdef{rig/o58_5hz/4dgs}{mid_psnr}{33.53}{}{1}
\resultdef{rig/o58_5hz/4dgs}{mid_ssim}{0.942}{}{1}
\resultdef{rig/o58_5hz/4dgs}{psnr}{33.53}{}{1}
\resultdef{rig/o58_5hz/4dgs}{ssim}{0.942}{}{1}
\resultdef{rig/o58_5hz/4dgs}{train_minutes}{35}{}{1}
\resultdef{rig/o58_5hz/def3dgs}{cam_p1_psnr}{34.60}{}{1}
\resultdef{rig/o58_5hz/def3dgs}{cam_p2_psnr}{35.80}{}{1}
\resultdef{rig/o58_5hz/def3dgs}{cam_p3_psnr}{34.71}{}{1}
\resultdef{rig/o58_5hz/def3dgs}{cam_p4_psnr}{34.74}{}{1}
\resultdef{rig/o58_5hz/def3dgs}{lpips}{0.035}{}{1}
\resultdef{rig/o58_5hz/def3dgs}{mask_lpips}{0.076}{}{1}
\resultdef{rig/o58_5hz/def3dgs}{mask_psnr}{26.55}{}{1}
\resultdef{rig/o58_5hz/def3dgs}{mask_ssim}{0.831}{}{1}
\resultdef{rig/o58_5hz/def3dgs}{mid_lpips}{0.035}{}{1}
\resultdef{rig/o58_5hz/def3dgs}{mid_mask_lpips}{0.076}{}{1}
\resultdef{rig/o58_5hz/def3dgs}{mid_mask_psnr}{26.55}{}{1}
\resultdef{rig/o58_5hz/def3dgs}{mid_mask_ssim}{0.831}{}{1}
\resultdef{rig/o58_5hz/def3dgs}{mid_psnr}{34.96}{}{1}
\resultdef{rig/o58_5hz/def3dgs}{mid_ssim}{0.958}{}{1}
\resultdef{rig/o58_5hz/def3dgs}{psnr}{34.96}{}{1}
\resultdef{rig/o58_5hz/def3dgs}{ssim}{0.958}{}{1}
\resultdef{rig/o58_5hz/def3dgs}{train_minutes}{15}{}{1}
\resultdef{rig/o58_5hz/ed3dgs}{cam_p1_psnr}{36.38}{}{1}
\resultdef{rig/o58_5hz/ed3dgs}{cam_p2_psnr}{37.58}{}{1}
\resultdef{rig/o58_5hz/ed3dgs}{cam_p3_psnr}{36.70}{}{1}
\resultdef{rig/o58_5hz/ed3dgs}{cam_p4_psnr}{36.28}{}{1}
\resultdef{rig/o58_5hz/ed3dgs}{iter_ms_p50}{71}{}{1}
\resultdef{rig/o58_5hz/ed3dgs}{iter_ms_p95}{126}{}{1}
\resultdef{rig/o58_5hz/ed3dgs}{lpips}{0.037}{}{1}
\resultdef{rig/o58_5hz/ed3dgs}{mask_lpips}{0.088}{}{1}
\resultdef{rig/o58_5hz/ed3dgs}{mask_psnr}{29.07}{}{1}
\resultdef{rig/o58_5hz/ed3dgs}{mask_ssim}{0.867}{}{1}
\resultdef{rig/o58_5hz/ed3dgs}{mid_lpips}{0.037}{}{1}
\resultdef{rig/o58_5hz/ed3dgs}{mid_mask_lpips}{0.088}{}{1}
\resultdef{rig/o58_5hz/ed3dgs}{mid_mask_psnr}{29.07}{}{1}
\resultdef{rig/o58_5hz/ed3dgs}{mid_mask_ssim}{0.867}{}{1}
\resultdef{rig/o58_5hz/ed3dgs}{mid_psnr}{36.73}{}{1}
\resultdef{rig/o58_5hz/ed3dgs}{mid_ssim}{0.962}{}{1}
\resultdef{rig/o58_5hz/ed3dgs}{n_dynamic}{23744}{}{1}
\resultdef{rig/o58_5hz/ed3dgs}{n_static}{259368}{}{1}
\resultdef{rig/o58_5hz/ed3dgs}{psnr}{36.73}{}{1}
\resultdef{rig/o58_5hz/ed3dgs}{ssim}{0.962}{}{1}
\resultdef{rig/o58_5hz/ed3dgs}{train_minutes}{44}{}{1}
\resultdef{rig/o58_5hz/ed3dgs_guard}{cam_p1_psnr}{36.39}{}{1}
\resultdef{rig/o58_5hz/ed3dgs_guard}{cam_p2_psnr}{37.58}{}{1}
\resultdef{rig/o58_5hz/ed3dgs_guard}{cam_p3_psnr}{36.65}{}{1}
\resultdef{rig/o58_5hz/ed3dgs_guard}{cam_p4_psnr}{36.17}{}{1}
\resultdef{rig/o58_5hz/ed3dgs_guard}{iter_ms_p50}{79}{}{1}
\resultdef{rig/o58_5hz/ed3dgs_guard}{iter_ms_p95}{104}{}{1}
\resultdef{rig/o58_5hz/ed3dgs_guard}{lpips}{0.037}{}{1}
\resultdef{rig/o58_5hz/ed3dgs_guard}{mask_lpips}{0.089}{}{1}
\resultdef{rig/o58_5hz/ed3dgs_guard}{mask_psnr}{29.03}{}{1}
\resultdef{rig/o58_5hz/ed3dgs_guard}{mask_ssim}{0.866}{}{1}
\resultdef{rig/o58_5hz/ed3dgs_guard}{mid_lpips}{0.037}{}{1}
\resultdef{rig/o58_5hz/ed3dgs_guard}{mid_mask_lpips}{0.089}{}{1}
\resultdef{rig/o58_5hz/ed3dgs_guard}{mid_mask_psnr}{29.03}{}{1}
\resultdef{rig/o58_5hz/ed3dgs_guard}{mid_mask_ssim}{0.866}{}{1}
\resultdef{rig/o58_5hz/ed3dgs_guard}{mid_psnr}{36.70}{}{1}
\resultdef{rig/o58_5hz/ed3dgs_guard}{mid_ssim}{0.962}{}{1}
\resultdef{rig/o58_5hz/ed3dgs_guard}{n_dynamic}{23932}{}{1}
\resultdef{rig/o58_5hz/ed3dgs_guard}{n_static}{246601}{}{1}
\resultdef{rig/o58_5hz/ed3dgs_guard}{psnr}{36.70}{}{1}
\resultdef{rig/o58_5hz/ed3dgs_guard}{ssim}{0.962}{}{1}
\resultdef{rig/o58_5hz/ed3dgs_guard}{train_minutes}{37}{}{1}
\resultdef{rig/o58_5hz/ed3dgs_main}{cam_p1_psnr}{36.38}{}{1}
\resultdef{rig/o58_5hz/ed3dgs_main}{cam_p2_psnr}{37.58}{}{1}
\resultdef{rig/o58_5hz/ed3dgs_main}{cam_p3_psnr}{36.70}{}{1}
\resultdef{rig/o58_5hz/ed3dgs_main}{cam_p4_psnr}{36.28}{}{1}
\resultdef{rig/o58_5hz/ed3dgs_main}{iter_ms_p50}{71}{}{1}
\resultdef{rig/o58_5hz/ed3dgs_main}{iter_ms_p95}{126}{}{1}
\resultdef{rig/o58_5hz/ed3dgs_main}{lpips}{0.037}{}{1}
\resultdef{rig/o58_5hz/ed3dgs_main}{mask_lpips}{0.088}{}{1}
\resultdef{rig/o58_5hz/ed3dgs_main}{mask_psnr}{29.07}{}{1}
\resultdef{rig/o58_5hz/ed3dgs_main}{mask_ssim}{0.867}{}{1}
\resultdef{rig/o58_5hz/ed3dgs_main}{mid_lpips}{0.037}{}{1}
\resultdef{rig/o58_5hz/ed3dgs_main}{mid_mask_lpips}{0.088}{}{1}
\resultdef{rig/o58_5hz/ed3dgs_main}{mid_mask_psnr}{29.07}{}{1}
\resultdef{rig/o58_5hz/ed3dgs_main}{mid_mask_ssim}{0.867}{}{1}
\resultdef{rig/o58_5hz/ed3dgs_main}{mid_psnr}{36.73}{}{1}
\resultdef{rig/o58_5hz/ed3dgs_main}{mid_ssim}{0.962}{}{1}
\resultdef{rig/o58_5hz/ed3dgs_main}{n_dynamic}{23744}{}{1}
\resultdef{rig/o58_5hz/ed3dgs_main}{n_static}{259368}{}{1}
\resultdef{rig/o58_5hz/ed3dgs_main}{psnr}{36.73}{}{1}
\resultdef{rig/o58_5hz/ed3dgs_main}{ssim}{0.962}{}{1}
\resultdef{rig/o58_5hz/ed3dgs_main}{train_minutes}{44}{}{1}
\resultdef{rig/o58_5hz/edmcgs}{cam_p1_psnr}{32.68}{}{1}
\resultdef{rig/o58_5hz/edmcgs}{cam_p2_psnr}{34.09}{}{1}
\resultdef{rig/o58_5hz/edmcgs}{cam_p3_psnr}{33.41}{}{1}
\resultdef{rig/o58_5hz/edmcgs}{cam_p4_psnr}{33.12}{}{1}
\resultdef{rig/o58_5hz/edmcgs}{iter_ms_p50}{28}{}{1}
\resultdef{rig/o58_5hz/edmcgs}{iter_ms_p95}{86}{}{1}
\resultdef{rig/o58_5hz/edmcgs}{lpips}{0.087}{}{1}
\resultdef{rig/o58_5hz/edmcgs}{mask_lpips}{0.160}{}{1}
\resultdef{rig/o58_5hz/edmcgs}{mask_psnr}{25.58}{}{1}
\resultdef{rig/o58_5hz/edmcgs}{mask_ssim}{0.800}{}{1}
\resultdef{rig/o58_5hz/edmcgs}{mid_lpips}{0.087}{}{1}
\resultdef{rig/o58_5hz/edmcgs}{mid_mask_lpips}{0.160}{}{1}
\resultdef{rig/o58_5hz/edmcgs}{mid_mask_psnr}{25.58}{}{1}
\resultdef{rig/o58_5hz/edmcgs}{mid_mask_ssim}{0.800}{}{1}
\resultdef{rig/o58_5hz/edmcgs}{mid_psnr}{33.32}{}{1}
\resultdef{rig/o58_5hz/edmcgs}{mid_ssim}{0.939}{}{1}
\resultdef{rig/o58_5hz/edmcgs}{n_dynamic}{29106}{}{1}
\resultdef{rig/o58_5hz/edmcgs}{n_static}{0}{}{1}
\resultdef{rig/o58_5hz/edmcgs}{psnr}{33.32}{}{1}
\resultdef{rig/o58_5hz/edmcgs}{ssim}{0.939}{}{1}
\resultdef{rig/o58_5hz/edmcgs}{train_minutes}{30}{}{1}
\resultdef{rig/o58_5hz/event4dgs}{cam_p1_psnr}{36.10}{}{1}
\resultdef{rig/o58_5hz/event4dgs}{cam_p2_psnr}{37.36}{}{1}
\resultdef{rig/o58_5hz/event4dgs}{cam_p3_psnr}{36.30}{}{1}
\resultdef{rig/o58_5hz/event4dgs}{cam_p4_psnr}{35.82}{}{1}
\resultdef{rig/o58_5hz/event4dgs}{iter_ms_p50}{363}{}{1}
\resultdef{rig/o58_5hz/event4dgs}{iter_ms_p95}{418}{}{1}
\resultdef{rig/o58_5hz/event4dgs}{lpips}{0.039}{}{1}
\resultdef{rig/o58_5hz/event4dgs}{mask_lpips}{0.104}{}{1}
\resultdef{rig/o58_5hz/event4dgs}{mask_psnr}{28.59}{}{1}
\resultdef{rig/o58_5hz/event4dgs}{mask_ssim}{0.857}{}{1}
\resultdef{rig/o58_5hz/event4dgs}{mid_lpips}{0.039}{}{1}
\resultdef{rig/o58_5hz/event4dgs}{mid_mask_lpips}{0.104}{}{1}
\resultdef{rig/o58_5hz/event4dgs}{mid_mask_psnr}{28.59}{}{1}
\resultdef{rig/o58_5hz/event4dgs}{mid_mask_ssim}{0.857}{}{1}
\resultdef{rig/o58_5hz/event4dgs}{mid_psnr}{36.40}{}{1}
\resultdef{rig/o58_5hz/event4dgs}{mid_ssim}{0.961}{}{1}
\resultdef{rig/o58_5hz/event4dgs}{n_dynamic}{0}{}{1}
\resultdef{rig/o58_5hz/event4dgs}{n_static}{250723}{}{1}
\resultdef{rig/o58_5hz/event4dgs}{psnr}{36.40}{}{1}
\resultdef{rig/o58_5hz/event4dgs}{ssim}{0.961}{}{1}
\resultdef{rig/o58_5hz/event4dgs}{train_minutes}{149}{}{1}
\resultdef{rig/o58_5hz/ours_S1}{cam_p1_psnr}{37.67}{}{1}
\resultdef{rig/o58_5hz/ours_S1}{cam_p2_psnr}{38.55}{}{1}
\resultdef{rig/o58_5hz/ours_S1}{cam_p3_psnr}{37.50}{}{1}
\resultdef{rig/o58_5hz/ours_S1}{cam_p4_psnr}{36.87}{}{1}
\resultdef{rig/o58_5hz/ours_S1}{iter_ms_p50}{18}{}{1}
\resultdef{rig/o58_5hz/ours_S1}{iter_ms_p95}{284}{}{1}
\resultdef{rig/o58_5hz/ours_S1}{lpips}{0.033}{}{1}
\resultdef{rig/o58_5hz/ours_S1}{mask_lpips}{0.063}{}{1}
\resultdef{rig/o58_5hz/ours_S1}{mask_psnr}{30.81}{}{1}
\resultdef{rig/o58_5hz/ours_S1}{mask_ssim}{0.893}{}{1}
\resultdef{rig/o58_5hz/ours_S1}{mid_lpips}{0.033}{}{1}
\resultdef{rig/o58_5hz/ours_S1}{mid_mask_lpips}{0.063}{}{1}
\resultdef{rig/o58_5hz/ours_S1}{mid_mask_psnr}{30.81}{}{1}
\resultdef{rig/o58_5hz/ours_S1}{mid_mask_ssim}{0.893}{}{1}
\resultdef{rig/o58_5hz/ours_S1}{mid_psnr}{37.65}{}{1}
\resultdef{rig/o58_5hz/ours_S1}{mid_ssim}{0.965}{}{1}
\resultdef{rig/o58_5hz/ours_S1}{n_dynamic}{19971}{}{1}
\resultdef{rig/o58_5hz/ours_S1}{n_static}{134418}{}{1}
\resultdef{rig/o58_5hz/ours_S1}{psnr}{37.65}{}{1}
\resultdef{rig/o58_5hz/ours_S1}{ssim}{0.965}{}{1}
\resultdef{rig/o58_5hz/ours_S1}{train_minutes}{52}{}{1}
\resultdef{rig/o58_5hz/rgbonly}{cam_p1_psnr}{35.40}{}{1}
\resultdef{rig/o58_5hz/rgbonly}{cam_p2_psnr}{36.68}{}{1}
\resultdef{rig/o58_5hz/rgbonly}{cam_p3_psnr}{35.96}{}{1}
\resultdef{rig/o58_5hz/rgbonly}{cam_p4_psnr}{35.93}{}{1}
\resultdef{rig/o58_5hz/rgbonly}{iter_ms_p50}{17}{}{1}
\resultdef{rig/o58_5hz/rgbonly}{iter_ms_p95}{19}{}{1}
\resultdef{rig/o58_5hz/rgbonly}{lpips}{0.031}{}{1}
\resultdef{rig/o58_5hz/rgbonly}{mask_lpips}{0.046}{}{1}
\resultdef{rig/o58_5hz/rgbonly}{mask_psnr}{28.39}{}{1}
\resultdef{rig/o58_5hz/rgbonly}{mask_ssim}{0.859}{}{1}
\resultdef{rig/o58_5hz/rgbonly}{mid_lpips}{0.031}{}{1}
\resultdef{rig/o58_5hz/rgbonly}{mid_mask_lpips}{0.046}{}{1}
\resultdef{rig/o58_5hz/rgbonly}{mid_mask_psnr}{28.39}{}{1}
\resultdef{rig/o58_5hz/rgbonly}{mid_mask_ssim}{0.859}{}{1}
\resultdef{rig/o58_5hz/rgbonly}{mid_psnr}{35.99}{}{1}
\resultdef{rig/o58_5hz/rgbonly}{mid_ssim}{0.960}{}{1}
\resultdef{rig/o58_5hz/rgbonly}{n_dynamic}{19743}{}{1}
\resultdef{rig/o58_5hz/rgbonly}{n_static}{134489}{}{1}
\resultdef{rig/o58_5hz/rgbonly}{psnr}{35.99}{}{1}
\resultdef{rig/o58_5hz/rgbonly}{ssim}{0.960}{}{1}
\resultdef{rig/o58_5hz/rgbonly}{train_minutes}{8}{}{1}
\resultdef{rig/o58_5hz/vfi_cbml}{cam_p1_psnr}{37.71}{}{1}
\resultdef{rig/o58_5hz/vfi_cbml}{cam_p2_psnr}{38.29}{}{1}
\resultdef{rig/o58_5hz/vfi_cbml}{cam_p3_psnr}{37.93}{}{1}
\resultdef{rig/o58_5hz/vfi_cbml}{cam_p4_psnr}{37.18}{}{1}
\resultdef{rig/o58_5hz/vfi_cbml}{lpips}{0.026}{}{1}
\resultdef{rig/o58_5hz/vfi_cbml}{mask_lpips}{0.030}{}{1}
\resultdef{rig/o58_5hz/vfi_cbml}{mask_psnr}{32.46}{}{1}
\resultdef{rig/o58_5hz/vfi_cbml}{mask_ssim}{0.925}{}{1}
\resultdef{rig/o58_5hz/vfi_cbml}{mid_lpips}{0.026}{}{1}
\resultdef{rig/o58_5hz/vfi_cbml}{mid_mask_lpips}{0.030}{}{1}
\resultdef{rig/o58_5hz/vfi_cbml}{mid_mask_psnr}{32.46}{}{1}
\resultdef{rig/o58_5hz/vfi_cbml}{mid_mask_ssim}{0.925}{}{1}
\resultdef{rig/o58_5hz/vfi_cbml}{mid_psnr}{37.78}{}{1}
\resultdef{rig/o58_5hz/vfi_cbml}{mid_ssim}{0.964}{}{1}
\resultdef{rig/o58_5hz/vfi_cbml}{psnr}{37.78}{}{1}
\resultdef{rig/o58_5hz/vfi_cbml}{ssim}{0.964}{}{1}
\resultdef{rig/o58_5hz/vfi_hold}{cam_p1_psnr}{32.10}{}{1}
\resultdef{rig/o58_5hz/vfi_hold}{cam_p2_psnr}{33.24}{}{1}
\resultdef{rig/o58_5hz/vfi_hold}{cam_p3_psnr}{32.41}{}{1}
\resultdef{rig/o58_5hz/vfi_hold}{cam_p4_psnr}{32.57}{}{1}
\resultdef{rig/o58_5hz/vfi_hold}{lpips}{0.016}{}{1}
\resultdef{rig/o58_5hz/vfi_hold}{mask_lpips}{0.050}{}{1}
\resultdef{rig/o58_5hz/vfi_hold}{mask_psnr}{24.25}{}{1}
\resultdef{rig/o58_5hz/vfi_hold}{mask_ssim}{0.764}{}{1}
\resultdef{rig/o58_5hz/vfi_hold}{mid_lpips}{0.016}{}{1}
\resultdef{rig/o58_5hz/vfi_hold}{mid_mask_lpips}{0.050}{}{1}
\resultdef{rig/o58_5hz/vfi_hold}{mid_mask_psnr}{24.25}{}{1}
\resultdef{rig/o58_5hz/vfi_hold}{mid_mask_ssim}{0.764}{}{1}
\resultdef{rig/o58_5hz/vfi_hold}{mid_psnr}{32.58}{}{1}
\resultdef{rig/o58_5hz/vfi_hold}{mid_ssim}{0.934}{}{1}
\resultdef{rig/o58_5hz/vfi_hold}{psnr}{32.58}{}{1}
\resultdef{rig/o58_5hz/vfi_hold}{ssim}{0.934}{}{1}
\resultdef{rig/o58_5hz/vfi_tl}{cam_p1_psnr}{37.21}{}{1}
\resultdef{rig/o58_5hz/vfi_tl}{cam_p2_psnr}{37.87}{}{1}
\resultdef{rig/o58_5hz/vfi_tl}{cam_p3_psnr}{37.60}{}{1}
\resultdef{rig/o58_5hz/vfi_tl}{cam_p4_psnr}{36.37}{}{1}
\resultdef{rig/o58_5hz/vfi_tl}{lpips}{0.013}{}{1}
\resultdef{rig/o58_5hz/vfi_tl}{mask_lpips}{0.030}{}{1}
\resultdef{rig/o58_5hz/vfi_tl}{mask_psnr}{31.59}{}{1}
\resultdef{rig/o58_5hz/vfi_tl}{mask_ssim}{0.905}{}{1}
\resultdef{rig/o58_5hz/vfi_tl}{mid_lpips}{0.013}{}{1}
\resultdef{rig/o58_5hz/vfi_tl}{mid_mask_lpips}{0.030}{}{1}
\resultdef{rig/o58_5hz/vfi_tl}{mid_mask_psnr}{31.59}{}{1}
\resultdef{rig/o58_5hz/vfi_tl}{mid_mask_ssim}{0.905}{}{1}
\resultdef{rig/o58_5hz/vfi_tl}{mid_psnr}{37.26}{}{1}
\resultdef{rig/o58_5hz/vfi_tl}{mid_ssim}{0.956}{}{1}
\resultdef{rig/o58_5hz/vfi_tl}{psnr}{37.26}{}{1}
\resultdef{rig/o58_5hz/vfi_tl}{ssim}{0.956}{}{1}
\resultdef{rig/r3/4dgs}{cam_p1_psnr}{24.78}{}{1}
\resultdef{rig/r3/4dgs}{cam_p2_psnr}{25.87}{}{1}
\resultdef{rig/r3/4dgs}{cam_p3_psnr}{24.27}{}{1}
\resultdef{rig/r3/4dgs}{cam_p4_psnr}{25.09}{}{1}
\resultdef{rig/r3/4dgs}{lpips}{0.110}{}{1}
\resultdef{rig/r3/4dgs}{mask_lpips}{0.216}{}{1}
\resultdef{rig/r3/4dgs}{mask_psnr}{17.08}{}{1}
\resultdef{rig/r3/4dgs}{mask_ssim}{0.600}{}{1}
\resultdef{rig/r3/4dgs}{mid_lpips}{0.117}{}{1}
\resultdef{rig/r3/4dgs}{mid_mask_lpips}{0.238}{}{1}
\resultdef{rig/r3/4dgs}{mid_mask_psnr}{16.02}{}{1}
\resultdef{rig/r3/4dgs}{mid_mask_ssim}{0.569}{}{1}
\resultdef{rig/r3/4dgs}{mid_psnr}{23.97}{}{1}
\resultdef{rig/r3/4dgs}{mid_ssim}{0.895}{}{1}
\resultdef{rig/r3/4dgs}{psnr}{25.00}{}{1}
\resultdef{rig/r3/4dgs}{ssim}{0.901}{}{1}
\resultdef{rig/r3/4dgs}{train_minutes}{49}{}{1}
\resultdef{rig/r3/def3dgs}{cam_p1_psnr}{25.41}{}{1}
\resultdef{rig/r3/def3dgs}{cam_p2_psnr}{26.29}{}{1}
\resultdef{rig/r3/def3dgs}{cam_p3_psnr}{24.58}{}{1}
\resultdef{rig/r3/def3dgs}{cam_p4_psnr}{25.87}{}{1}
\resultdef{rig/r3/def3dgs}{lpips}{0.073}{}{1}
\resultdef{rig/r3/def3dgs}{mask_lpips}{0.179}{}{1}
\resultdef{rig/r3/def3dgs}{mask_psnr}{17.41}{}{1}
\resultdef{rig/r3/def3dgs}{mask_ssim}{0.636}{}{1}
\resultdef{rig/r3/def3dgs}{mid_lpips}{0.079}{}{1}
\resultdef{rig/r3/def3dgs}{mid_mask_lpips}{0.200}{}{1}
\resultdef{rig/r3/def3dgs}{mid_mask_psnr}{16.62}{}{1}
\resultdef{rig/r3/def3dgs}{mid_mask_ssim}{0.609}{}{1}
\resultdef{rig/r3/def3dgs}{mid_psnr}{24.74}{}{1}
\resultdef{rig/r3/def3dgs}{mid_ssim}{0.916}{}{1}
\resultdef{rig/r3/def3dgs}{psnr}{25.54}{}{1}
\resultdef{rig/r3/def3dgs}{ssim}{0.920}{}{1}
\resultdef{rig/r3/def3dgs}{train_minutes}{20}{}{1}
\resultdef{rig/r3/ed3dgs}{cam_p1_psnr}{27.78}{}{1}
\resultdef{rig/r3/ed3dgs}{cam_p2_psnr}{30.22}{}{1}
\resultdef{rig/r3/ed3dgs}{cam_p3_psnr}{28.84}{}{1}
\resultdef{rig/r3/ed3dgs}{cam_p4_psnr}{29.14}{}{1}
\resultdef{rig/r3/ed3dgs}{iter_ms_p50}{78}{}{1}
\resultdef{rig/r3/ed3dgs}{iter_ms_p95}{130}{}{1}
\resultdef{rig/r3/ed3dgs}{lpips}{0.070}{}{1}
\resultdef{rig/r3/ed3dgs}{mask_lpips}{0.174}{}{1}
\resultdef{rig/r3/ed3dgs}{mask_psnr}{21.10}{}{1}
\resultdef{rig/r3/ed3dgs}{mask_ssim}{0.715}{}{1}
\resultdef{rig/r3/ed3dgs}{mid_lpips}{0.071}{}{1}
\resultdef{rig/r3/ed3dgs}{mid_mask_lpips}{0.178}{}{1}
\resultdef{rig/r3/ed3dgs}{mid_mask_psnr}{20.81}{}{1}
\resultdef{rig/r3/ed3dgs}{mid_mask_ssim}{0.707}{}{1}
\resultdef{rig/r3/ed3dgs}{mid_psnr}{28.69}{}{1}
\resultdef{rig/r3/ed3dgs}{mid_ssim}{0.930}{}{1}
\resultdef{rig/r3/ed3dgs}{n_dynamic}{23229}{}{1}
\resultdef{rig/r3/ed3dgs}{n_static}{236004}{}{1}
\resultdef{rig/r3/ed3dgs}{psnr}{29.00}{}{1}
\resultdef{rig/r3/ed3dgs}{ssim}{0.932}{}{1}
\resultdef{rig/r3/ed3dgs}{train_minutes}{48}{}{1}
\resultdef{rig/r3/ed3dgs_main}{cam_p1_psnr}{27.78}{}{1}
\resultdef{rig/r3/ed3dgs_main}{cam_p2_psnr}{30.22}{}{1}
\resultdef{rig/r3/ed3dgs_main}{cam_p3_psnr}{28.84}{}{1}
\resultdef{rig/r3/ed3dgs_main}{cam_p4_psnr}{29.14}{}{1}
\resultdef{rig/r3/ed3dgs_main}{iter_ms_p50}{78}{}{1}
\resultdef{rig/r3/ed3dgs_main}{iter_ms_p95}{130}{}{1}
\resultdef{rig/r3/ed3dgs_main}{lpips}{0.070}{}{1}
\resultdef{rig/r3/ed3dgs_main}{mask_lpips}{0.174}{}{1}
\resultdef{rig/r3/ed3dgs_main}{mask_psnr}{21.10}{}{1}
\resultdef{rig/r3/ed3dgs_main}{mask_ssim}{0.715}{}{1}
\resultdef{rig/r3/ed3dgs_main}{mid_lpips}{0.071}{}{1}
\resultdef{rig/r3/ed3dgs_main}{mid_mask_lpips}{0.178}{}{1}
\resultdef{rig/r3/ed3dgs_main}{mid_mask_psnr}{20.81}{}{1}
\resultdef{rig/r3/ed3dgs_main}{mid_mask_ssim}{0.707}{}{1}
\resultdef{rig/r3/ed3dgs_main}{mid_psnr}{28.69}{}{1}
\resultdef{rig/r3/ed3dgs_main}{mid_ssim}{0.930}{}{1}
\resultdef{rig/r3/ed3dgs_main}{n_dynamic}{23229}{}{1}
\resultdef{rig/r3/ed3dgs_main}{n_static}{236004}{}{1}
\resultdef{rig/r3/ed3dgs_main}{psnr}{29.00}{}{1}
\resultdef{rig/r3/ed3dgs_main}{ssim}{0.932}{}{1}
\resultdef{rig/r3/ed3dgs_main}{train_minutes}{48}{}{1}
\resultdef{rig/r3/ed3dgs_raw}{cam_p1_psnr}{26.97}{}{1}
\resultdef{rig/r3/ed3dgs_raw}{cam_p2_psnr}{29.15}{}{1}
\resultdef{rig/r3/ed3dgs_raw}{cam_p3_psnr}{27.93}{}{1}
\resultdef{rig/r3/ed3dgs_raw}{cam_p4_psnr}{27.69}{}{1}
\resultdef{rig/r3/ed3dgs_raw}{iter_ms_p50}{111}{}{1}
\resultdef{rig/r3/ed3dgs_raw}{iter_ms_p95}{180}{}{1}
\resultdef{rig/r3/ed3dgs_raw}{lpips}{0.075}{}{1}
\resultdef{rig/r3/ed3dgs_raw}{mask_lpips}{0.193}{}{1}
\resultdef{rig/r3/ed3dgs_raw}{mask_psnr}{19.97}{}{1}
\resultdef{rig/r3/ed3dgs_raw}{mask_ssim}{0.683}{}{1}
\resultdef{rig/r3/ed3dgs_raw}{mid_lpips}{0.078}{}{1}
\resultdef{rig/r3/ed3dgs_raw}{mid_mask_lpips}{0.198}{}{1}
\resultdef{rig/r3/ed3dgs_raw}{mid_mask_psnr}{19.60}{}{1}
\resultdef{rig/r3/ed3dgs_raw}{mid_mask_ssim}{0.672}{}{1}
\resultdef{rig/r3/ed3dgs_raw}{mid_psnr}{27.57}{}{1}
\resultdef{rig/r3/ed3dgs_raw}{mid_ssim}{0.925}{}{1}
\resultdef{rig/r3/ed3dgs_raw}{n_dynamic}{26898}{}{1}
\resultdef{rig/r3/ed3dgs_raw}{n_static}{236846}{}{1}
\resultdef{rig/r3/ed3dgs_raw}{psnr}{27.93}{}{1}
\resultdef{rig/r3/ed3dgs_raw}{ssim}{0.926}{}{1}
\resultdef{rig/r3/ed3dgs_raw}{train_minutes}{74}{}{1}
\resultdef{rig/r3/edmcgs}{cam_p1_psnr}{26.64}{}{1}
\resultdef{rig/r3/edmcgs}{cam_p2_psnr}{27.73}{}{1}
\resultdef{rig/r3/edmcgs}{cam_p3_psnr}{26.03}{}{1}
\resultdef{rig/r3/edmcgs}{cam_p4_psnr}{26.99}{}{1}
\resultdef{rig/r3/edmcgs}{iter_ms_p50}{30}{}{1}
\resultdef{rig/r3/edmcgs}{iter_ms_p95}{112}{}{1}
\resultdef{rig/r3/edmcgs}{lpips}{0.120}{}{1}
\resultdef{rig/r3/edmcgs}{mask_lpips}{0.223}{}{1}
\resultdef{rig/r3/edmcgs}{mask_psnr}{18.86}{}{1}
\resultdef{rig/r3/edmcgs}{mask_ssim}{0.675}{}{1}
\resultdef{rig/r3/edmcgs}{mid_lpips}{0.123}{}{1}
\resultdef{rig/r3/edmcgs}{mid_mask_lpips}{0.233}{}{1}
\resultdef{rig/r3/edmcgs}{mid_mask_psnr}{18.30}{}{1}
\resultdef{rig/r3/edmcgs}{mid_mask_ssim}{0.662}{}{1}
\resultdef{rig/r3/edmcgs}{mid_psnr}{26.31}{}{1}
\resultdef{rig/r3/edmcgs}{mid_ssim}{0.909}{}{1}
\resultdef{rig/r3/edmcgs}{n_dynamic}{27208}{}{1}
\resultdef{rig/r3/edmcgs}{n_static}{0}{}{1}
\resultdef{rig/r3/edmcgs}{psnr}{26.85}{}{1}
\resultdef{rig/r3/edmcgs}{ssim}{0.911}{}{1}
\resultdef{rig/r3/edmcgs}{train_minutes}{32}{}{1}
\resultdef{rig/r3/ours}{cam_p1_psnr}{28.70}{0.04}{2}
\resultdef{rig/r3/ours}{cam_p2_psnr}{29.79}{0.04}{2}
\resultdef{rig/r3/ours}{cam_p3_psnr}{27.37}{0.17}{2}
\resultdef{rig/r3/ours}{cam_p4_psnr}{29.36}{0.05}{2}
\resultdef{rig/r3/ours}{iter_ms_p50}{55}{25}{2}
\resultdef{rig/r3/ours}{iter_ms_p95}{578}{240}{2}
\resultdef{rig/r3/ours}{lpips}{0.072}{0.000}{2}
\resultdef{rig/r3/ours}{mask_lpips}{0.163}{0.001}{2}
\resultdef{rig/r3/ours}{mask_psnr}{20.86}{0.05}{2}
\resultdef{rig/r3/ours}{mask_ssim}{0.728}{0.002}{2}
\resultdef{rig/r3/ours}{mid_lpips}{0.075}{0.000}{2}
\resultdef{rig/r3/ours}{mid_mask_lpips}{0.172}{0.000}{2}
\resultdef{rig/r3/ours}{mid_mask_psnr}{20.37}{0.00}{2}
\resultdef{rig/r3/ours}{mid_mask_ssim}{0.716}{0.001}{2}
\resultdef{rig/r3/ours}{mid_psnr}{28.33}{0.00}{2}
\resultdef{rig/r3/ours}{mid_ssim}{0.930}{0.000}{2}
\resultdef{rig/r3/ours}{n_dynamic}{10996}{1296}{2}
\resultdef{rig/r3/ours}{n_static}{76084}{2194}{2}
\resultdef{rig/r3/ours}{psnr}{28.81}{0.05}{2}
\resultdef{rig/r3/ours}{ssim}{0.932}{0.000}{2}
\resultdef{rig/r3/ours}{train_minutes}{95}{46}{2}
\resultdef{rig/r3/ours_S1}{cam_p1_psnr}{28.83}{}{1}
\resultdef{rig/r3/ours_S1}{cam_p2_psnr}{30.08}{}{1}
\resultdef{rig/r3/ours_S1}{cam_p3_psnr}{28.15}{}{1}
\resultdef{rig/r3/ours_S1}{cam_p4_psnr}{29.58}{}{1}
\resultdef{rig/r3/ours_S1}{iter_ms_p50}{59}{}{1}
\resultdef{rig/r3/ours_S1}{iter_ms_p95}{545}{}{1}
\resultdef{rig/r3/ours_S1}{lpips}{0.062}{}{1}
\resultdef{rig/r3/ours_S1}{mask_lpips}{0.145}{}{1}
\resultdef{rig/r3/ours_S1}{mask_psnr}{21.20}{}{1}
\resultdef{rig/r3/ours_S1}{mask_ssim}{0.724}{}{1}
\resultdef{rig/r3/ours_S1}{mid_lpips}{0.067}{}{1}
\resultdef{rig/r3/ours_S1}{mid_mask_lpips}{0.160}{}{1}
\resultdef{rig/r3/ours_S1}{mid_mask_psnr}{20.83}{}{1}
\resultdef{rig/r3/ours_S1}{mid_mask_ssim}{0.713}{}{1}
\resultdef{rig/r3/ours_S1}{mid_psnr}{28.79}{}{1}
\resultdef{rig/r3/ours_S1}{mid_ssim}{0.931}{}{1}
\resultdef{rig/r3/ours_S1}{n_dynamic}{30653}{}{1}
\resultdef{rig/r3/ours_S1}{n_static}{120616}{}{1}
\resultdef{rig/r3/ours_S1}{psnr}{29.16}{}{1}
\resultdef{rig/r3/ours_S1}{ssim}{0.933}{}{1}
\resultdef{rig/r3/ours_S1}{train_minutes}{91}{}{1}
\resultdef{rig/r3/raw_fixed}{cam_p1_psnr}{27.61}{}{1}
\resultdef{rig/r3/raw_fixed}{cam_p2_psnr}{28.61}{}{1}
\resultdef{rig/r3/raw_fixed}{cam_p3_psnr}{26.55}{}{1}
\resultdef{rig/r3/raw_fixed}{cam_p4_psnr}{25.88}{}{1}
\resultdef{rig/r3/raw_fixed}{iter_ms_p50}{62}{}{1}
\resultdef{rig/r3/raw_fixed}{iter_ms_p95}{474}{}{1}
\resultdef{rig/r3/raw_fixed}{lpips}{0.081}{}{1}
\resultdef{rig/r3/raw_fixed}{mask_lpips}{0.201}{}{1}
\resultdef{rig/r3/raw_fixed}{mask_psnr}{19.13}{}{1}
\resultdef{rig/r3/raw_fixed}{mask_ssim}{0.673}{}{1}
\resultdef{rig/r3/raw_fixed}{mid_lpips}{0.084}{}{1}
\resultdef{rig/r3/raw_fixed}{mid_mask_lpips}{0.206}{}{1}
\resultdef{rig/r3/raw_fixed}{mid_mask_psnr}{18.71}{}{1}
\resultdef{rig/r3/raw_fixed}{mid_mask_ssim}{0.662}{}{1}
\resultdef{rig/r3/raw_fixed}{mid_psnr}{26.77}{}{1}
\resultdef{rig/r3/raw_fixed}{mid_ssim}{0.922}{}{1}
\resultdef{rig/r3/raw_fixed}{n_dynamic}{10132}{}{1}
\resultdef{rig/r3/raw_fixed}{n_static}{79892}{}{1}
\resultdef{rig/r3/raw_fixed}{psnr}{27.16}{}{1}
\resultdef{rig/r3/raw_fixed}{ssim}{0.923}{}{1}
\resultdef{rig/r3/raw_fixed}{train_minutes}{71}{}{1}
\resultdef{rig/r3/raw_sensor}{cam_p1_psnr}{27.53}{}{1}
\resultdef{rig/r3/raw_sensor}{cam_p2_psnr}{28.73}{}{1}
\resultdef{rig/r3/raw_sensor}{cam_p3_psnr}{26.40}{}{1}
\resultdef{rig/r3/raw_sensor}{cam_p4_psnr}{27.13}{}{1}
\resultdef{rig/r3/raw_sensor}{iter_ms_p50}{60}{}{1}
\resultdef{rig/r3/raw_sensor}{iter_ms_p95}{702}{}{1}
\resultdef{rig/r3/raw_sensor}{lpips}{0.079}{}{1}
\resultdef{rig/r3/raw_sensor}{mask_lpips}{0.191}{}{1}
\resultdef{rig/r3/raw_sensor}{mask_psnr}{19.40}{}{1}
\resultdef{rig/r3/raw_sensor}{mask_ssim}{0.685}{}{1}
\resultdef{rig/r3/raw_sensor}{mid_lpips}{0.082}{}{1}
\resultdef{rig/r3/raw_sensor}{mid_mask_lpips}{0.199}{}{1}
\resultdef{rig/r3/raw_sensor}{mid_mask_psnr}{18.91}{}{1}
\resultdef{rig/r3/raw_sensor}{mid_mask_ssim}{0.673}{}{1}
\resultdef{rig/r3/raw_sensor}{mid_psnr}{26.97}{}{1}
\resultdef{rig/r3/raw_sensor}{mid_ssim}{0.923}{}{1}
\resultdef{rig/r3/raw_sensor}{n_dynamic}{9188}{}{1}
\resultdef{rig/r3/raw_sensor}{n_static}{76584}{}{1}
\resultdef{rig/r3/raw_sensor}{psnr}{27.45}{}{1}
\resultdef{rig/r3/raw_sensor}{ssim}{0.925}{}{1}
\resultdef{rig/r3/raw_sensor}{train_minutes}{115}{}{1}
\resultdef{rig/r3/rgbonly}{cam_p1_psnr}{25.36}{}{1}
\resultdef{rig/r3/rgbonly}{cam_p2_psnr}{25.42}{}{1}
\resultdef{rig/r3/rgbonly}{cam_p3_psnr}{24.22}{}{1}
\resultdef{rig/r3/rgbonly}{cam_p4_psnr}{25.81}{}{1}
\resultdef{rig/r3/rgbonly}{iter_ms_p50}{35}{}{1}
\resultdef{rig/r3/rgbonly}{iter_ms_p95}{90}{}{1}
\resultdef{rig/r3/rgbonly}{lpips}{0.077}{}{1}
\resultdef{rig/r3/rgbonly}{mask_lpips}{0.180}{}{1}
\resultdef{rig/r3/rgbonly}{mask_psnr}{17.70}{}{1}
\resultdef{rig/r3/rgbonly}{mask_ssim}{0.600}{}{1}
\resultdef{rig/r3/rgbonly}{mid_lpips}{0.084}{}{1}
\resultdef{rig/r3/rgbonly}{mid_mask_lpips}{0.206}{}{1}
\resultdef{rig/r3/rgbonly}{mid_mask_psnr}{17.02}{}{1}
\resultdef{rig/r3/rgbonly}{mid_mask_ssim}{0.584}{}{1}
\resultdef{rig/r3/rgbonly}{mid_psnr}{24.88}{}{1}
\resultdef{rig/r3/rgbonly}{mid_ssim}{0.901}{}{1}
\resultdef{rig/r3/rgbonly}{n_dynamic}{29467}{}{1}
\resultdef{rig/r3/rgbonly}{n_static}{117681}{}{1}
\resultdef{rig/r3/rgbonly}{psnr}{25.20}{}{1}
\resultdef{rig/r3/rgbonly}{ssim}{0.899}{}{1}
\resultdef{rig/r3/rgbonly}{train_minutes}{20}{}{1}
\resultdef{rig/r3/selfcal}{cam_p1_psnr}{28.14}{}{1}
\resultdef{rig/r3/selfcal}{cam_p2_psnr}{29.73}{}{1}
\resultdef{rig/r3/selfcal}{cam_p3_psnr}{27.32}{}{1}
\resultdef{rig/r3/selfcal}{cam_p4_psnr}{29.04}{}{1}
\resultdef{rig/r3/selfcal}{iter_ms_p50}{151}{}{1}
\resultdef{rig/r3/selfcal}{iter_ms_p95}{760}{}{1}
\resultdef{rig/r3/selfcal}{lpips}{0.074}{}{1}
\resultdef{rig/r3/selfcal}{mask_lpips}{0.170}{}{1}
\resultdef{rig/r3/selfcal}{mask_psnr}{20.61}{}{1}
\resultdef{rig/r3/selfcal}{mask_ssim}{0.717}{}{1}
\resultdef{rig/r3/selfcal}{mid_lpips}{0.077}{}{1}
\resultdef{rig/r3/selfcal}{mid_mask_lpips}{0.178}{}{1}
\resultdef{rig/r3/selfcal}{mid_mask_psnr}{20.19}{}{1}
\resultdef{rig/r3/selfcal}{mid_mask_ssim}{0.705}{}{1}
\resultdef{rig/r3/selfcal}{mid_psnr}{28.13}{}{1}
\resultdef{rig/r3/selfcal}{mid_ssim}{0.927}{}{1}
\resultdef{rig/r3/selfcal}{n_dynamic}{12717}{}{1}
\resultdef{rig/r3/selfcal}{n_static}{71229}{}{1}
\resultdef{rig/r3/selfcal}{psnr}{28.56}{}{1}
\resultdef{rig/r3/selfcal}{ssim}{0.930}{}{1}
\resultdef{rig/r3/selfcal}{train_minutes}{134}{}{1}
\resultdef{rig/roll/4dgs}{cam_p1_psnr}{24.49}{}{1}
\resultdef{rig/roll/4dgs}{cam_p2_psnr}{24.83}{}{1}
\resultdef{rig/roll/4dgs}{cam_p3_psnr}{24.58}{}{1}
\resultdef{rig/roll/4dgs}{cam_p4_psnr}{25.34}{}{1}
\resultdef{rig/roll/4dgs}{lpips}{0.109}{}{1}
\resultdef{rig/roll/4dgs}{mask_lpips}{0.138}{}{1}
\resultdef{rig/roll/4dgs}{mask_psnr}{18.82}{}{1}
\resultdef{rig/roll/4dgs}{mask_ssim}{0.660}{}{1}
\resultdef{rig/roll/4dgs}{mid_lpips}{0.106}{}{1}
\resultdef{rig/roll/4dgs}{mid_mask_lpips}{0.134}{}{1}
\resultdef{rig/roll/4dgs}{mid_mask_psnr}{18.72}{}{1}
\resultdef{rig/roll/4dgs}{mid_mask_ssim}{0.663}{}{1}
\resultdef{rig/roll/4dgs}{mid_psnr}{24.78}{}{1}
\resultdef{rig/roll/4dgs}{mid_ssim}{0.883}{}{1}
\resultdef{rig/roll/4dgs}{psnr}{24.81}{}{1}
\resultdef{rig/roll/4dgs}{ssim}{0.880}{}{1}
\resultdef{rig/roll/4dgs}{train_minutes}{50}{}{1}
\resultdef{rig/roll/abl_RawSF}{cam_p1_psnr}{30.27}{}{1}
\resultdef{rig/roll/abl_RawSF}{cam_p2_psnr}{30.38}{}{1}
\resultdef{rig/roll/abl_RawSF}{cam_p3_psnr}{29.84}{}{1}
\resultdef{rig/roll/abl_RawSF}{cam_p4_psnr}{27.30}{}{1}
\resultdef{rig/roll/abl_RawSF}{iter_ms_p50}{43}{}{1}
\resultdef{rig/roll/abl_RawSF}{iter_ms_p95}{374}{}{1}
\resultdef{rig/roll/abl_RawSF}{lpips}{0.060}{}{1}
\resultdef{rig/roll/abl_RawSF}{mask_lpips}{0.087}{}{1}
\resultdef{rig/roll/abl_RawSF}{mask_psnr}{23.55}{}{1}
\resultdef{rig/roll/abl_RawSF}{mask_ssim}{0.756}{}{1}
\resultdef{rig/roll/abl_RawSF}{mid_lpips}{0.063}{}{1}
\resultdef{rig/roll/abl_RawSF}{mid_mask_lpips}{0.093}{}{1}
\resultdef{rig/roll/abl_RawSF}{mid_mask_psnr}{23.02}{}{1}
\resultdef{rig/roll/abl_RawSF}{mid_mask_ssim}{0.744}{}{1}
\resultdef{rig/roll/abl_RawSF}{mid_psnr}{28.99}{}{1}
\resultdef{rig/roll/abl_RawSF}{mid_ssim}{0.917}{}{1}
\resultdef{rig/roll/abl_RawSF}{n_dynamic}{41671}{}{1}
\resultdef{rig/roll/abl_RawSF}{n_static}{148880}{}{1}
\resultdef{rig/roll/abl_RawSF}{psnr}{29.44}{}{1}
\resultdef{rig/roll/abl_RawSF}{ssim}{0.919}{}{1}
\resultdef{rig/roll/abl_RawSF}{train_minutes}{67}{}{1}
\resultdef{rig/roll/abl_RawSL}{cam_p1_psnr}{30.35}{}{1}
\resultdef{rig/roll/abl_RawSL}{cam_p2_psnr}{30.68}{}{1}
\resultdef{rig/roll/abl_RawSL}{cam_p3_psnr}{29.91}{}{1}
\resultdef{rig/roll/abl_RawSL}{cam_p4_psnr}{28.39}{}{1}
\resultdef{rig/roll/abl_RawSL}{iter_ms_p50}{45}{}{1}
\resultdef{rig/roll/abl_RawSL}{iter_ms_p95}{509}{}{1}
\resultdef{rig/roll/abl_RawSL}{lpips}{0.052}{}{1}
\resultdef{rig/roll/abl_RawSL}{mask_lpips}{0.074}{}{1}
\resultdef{rig/roll/abl_RawSL}{mask_psnr}{23.96}{}{1}
\resultdef{rig/roll/abl_RawSL}{mask_ssim}{0.760}{}{1}
\resultdef{rig/roll/abl_RawSL}{mid_lpips}{0.055}{}{1}
\resultdef{rig/roll/abl_RawSL}{mid_mask_lpips}{0.080}{}{1}
\resultdef{rig/roll/abl_RawSL}{mid_mask_psnr}{23.38}{}{1}
\resultdef{rig/roll/abl_RawSL}{mid_mask_ssim}{0.747}{}{1}
\resultdef{rig/roll/abl_RawSL}{mid_psnr}{29.33}{}{1}
\resultdef{rig/roll/abl_RawSL}{mid_ssim}{0.917}{}{1}
\resultdef{rig/roll/abl_RawSL}{n_dynamic}{42081}{}{1}
\resultdef{rig/roll/abl_RawSL}{n_static}{140083}{}{1}
\resultdef{rig/roll/abl_RawSL}{psnr}{29.83}{}{1}
\resultdef{rig/roll/abl_RawSL}{ssim}{0.920}{}{1}
\resultdef{rig/roll/abl_RawSL}{train_minutes}{95}{}{1}
\resultdef{rig/roll/abl_SF}{cam_p1_psnr}{31.84}{}{1}
\resultdef{rig/roll/abl_SF}{cam_p2_psnr}{31.49}{}{1}
\resultdef{rig/roll/abl_SF}{cam_p3_psnr}{31.06}{}{1}
\resultdef{rig/roll/abl_SF}{cam_p4_psnr}{31.04}{}{1}
\resultdef{rig/roll/abl_SF}{iter_ms_p50}{48}{}{1}
\resultdef{rig/roll/abl_SF}{iter_ms_p95}{413}{}{1}
\resultdef{rig/roll/abl_SF}{lpips}{0.053}{}{1}
\resultdef{rig/roll/abl_SF}{mask_lpips}{0.073}{}{1}
\resultdef{rig/roll/abl_SF}{mask_psnr}{25.62}{}{1}
\resultdef{rig/roll/abl_SF}{mask_ssim}{0.799}{}{1}
\resultdef{rig/roll/abl_SF}{mid_lpips}{0.057}{}{1}
\resultdef{rig/roll/abl_SF}{mid_mask_lpips}{0.080}{}{1}
\resultdef{rig/roll/abl_SF}{mid_mask_psnr}{24.97}{}{1}
\resultdef{rig/roll/abl_SF}{mid_mask_ssim}{0.787}{}{1}
\resultdef{rig/roll/abl_SF}{mid_psnr}{30.81}{}{1}
\resultdef{rig/roll/abl_SF}{mid_ssim}{0.927}{}{1}
\resultdef{rig/roll/abl_SF}{n_dynamic}{42088}{}{1}
\resultdef{rig/roll/abl_SF}{n_static}{148179}{}{1}
\resultdef{rig/roll/abl_SF}{psnr}{31.36}{}{1}
\resultdef{rig/roll/abl_SF}{ssim}{0.929}{}{1}
\resultdef{rig/roll/abl_SF}{train_minutes}{75}{}{1}
\resultdef{rig/roll/abl_ctl}{cam_p1_psnr}{32.26}{}{1}
\resultdef{rig/roll/abl_ctl}{cam_p2_psnr}{31.84}{}{1}
\resultdef{rig/roll/abl_ctl}{cam_p3_psnr}{31.06}{}{1}
\resultdef{rig/roll/abl_ctl}{cam_p4_psnr}{31.17}{}{1}
\resultdef{rig/roll/abl_ctl}{iter_ms_p50}{41}{}{1}
\resultdef{rig/roll/abl_ctl}{iter_ms_p95}{488}{}{1}
\resultdef{rig/roll/abl_ctl}{lpips}{0.047}{}{1}
\resultdef{rig/roll/abl_ctl}{mask_lpips}{0.063}{}{1}
\resultdef{rig/roll/abl_ctl}{mask_psnr}{25.88}{}{1}
\resultdef{rig/roll/abl_ctl}{mask_ssim}{0.802}{}{1}
\resultdef{rig/roll/abl_ctl}{mid_lpips}{0.051}{}{1}
\resultdef{rig/roll/abl_ctl}{mid_mask_lpips}{0.070}{}{1}
\resultdef{rig/roll/abl_ctl}{mid_mask_psnr}{25.32}{}{1}
\resultdef{rig/roll/abl_ctl}{mid_mask_ssim}{0.790}{}{1}
\resultdef{rig/roll/abl_ctl}{mid_psnr}{31.12}{}{1}
\resultdef{rig/roll/abl_ctl}{mid_ssim}{0.927}{}{1}
\resultdef{rig/roll/abl_ctl}{n_dynamic}{40778}{}{1}
\resultdef{rig/roll/abl_ctl}{n_static}{147708}{}{1}
\resultdef{rig/roll/abl_ctl}{psnr}{31.58}{}{1}
\resultdef{rig/roll/abl_ctl}{ssim}{0.930}{}{1}
\resultdef{rig/roll/abl_ctl}{train_minutes}{91}{}{1}
\resultdef{rig/roll/def3dgs}{cam_p1_psnr}{27.92}{}{1}
\resultdef{rig/roll/def3dgs}{cam_p2_psnr}{28.28}{}{1}
\resultdef{rig/roll/def3dgs}{cam_p3_psnr}{28.25}{}{1}
\resultdef{rig/roll/def3dgs}{cam_p4_psnr}{28.25}{}{1}
\resultdef{rig/roll/def3dgs}{lpips}{0.059}{}{1}
\resultdef{rig/roll/def3dgs}{mask_lpips}{0.082}{}{1}
\resultdef{rig/roll/def3dgs}{mask_psnr}{22.21}{}{1}
\resultdef{rig/roll/def3dgs}{mask_ssim}{0.747}{}{1}
\resultdef{rig/roll/def3dgs}{mid_lpips}{0.063}{}{1}
\resultdef{rig/roll/def3dgs}{mid_mask_lpips}{0.090}{}{1}
\resultdef{rig/roll/def3dgs}{mid_mask_psnr}{21.20}{}{1}
\resultdef{rig/roll/def3dgs}{mid_mask_ssim}{0.727}{}{1}
\resultdef{rig/roll/def3dgs}{mid_psnr}{27.25}{}{1}
\resultdef{rig/roll/def3dgs}{mid_ssim}{0.912}{}{1}
\resultdef{rig/roll/def3dgs}{psnr}{28.18}{}{1}
\resultdef{rig/roll/def3dgs}{ssim}{0.916}{}{1}
\resultdef{rig/roll/def3dgs}{train_minutes}{25}{}{1}
\resultdef{rig/roll/ed3dgs}{cam_p1_psnr}{29.78}{}{1}
\resultdef{rig/roll/ed3dgs}{cam_p2_psnr}{30.06}{}{1}
\resultdef{rig/roll/ed3dgs}{cam_p3_psnr}{29.37}{}{1}
\resultdef{rig/roll/ed3dgs}{cam_p4_psnr}{30.14}{}{1}
\resultdef{rig/roll/ed3dgs}{iter_ms_p50}{113}{}{1}
\resultdef{rig/roll/ed3dgs}{iter_ms_p95}{142}{}{1}
\resultdef{rig/roll/ed3dgs}{lpips}{0.075}{}{1}
\resultdef{rig/roll/ed3dgs}{mask_lpips}{0.110}{}{1}
\resultdef{rig/roll/ed3dgs}{mask_psnr}{24.02}{}{1}
\resultdef{rig/roll/ed3dgs}{mask_ssim}{0.759}{}{1}
\resultdef{rig/roll/ed3dgs}{mid_lpips}{0.073}{}{1}
\resultdef{rig/roll/ed3dgs}{mid_mask_lpips}{0.107}{}{1}
\resultdef{rig/roll/ed3dgs}{mid_mask_psnr}{24.19}{}{1}
\resultdef{rig/roll/ed3dgs}{mid_mask_ssim}{0.759}{}{1}
\resultdef{rig/roll/ed3dgs}{mid_psnr}{30.06}{}{1}
\resultdef{rig/roll/ed3dgs}{mid_ssim}{0.918}{}{1}
\resultdef{rig/roll/ed3dgs}{n_dynamic}{43690}{}{1}
\resultdef{rig/roll/ed3dgs}{n_static}{288234}{}{1}
\resultdef{rig/roll/ed3dgs}{psnr}{29.84}{}{1}
\resultdef{rig/roll/ed3dgs}{ssim}{0.917}{}{1}
\resultdef{rig/roll/ed3dgs}{train_minutes}{48}{}{1}
\resultdef{rig/roll/ed3dgs_main}{cam_p1_psnr}{29.78}{}{1}
\resultdef{rig/roll/ed3dgs_main}{cam_p2_psnr}{30.06}{}{1}
\resultdef{rig/roll/ed3dgs_main}{cam_p3_psnr}{29.37}{}{1}
\resultdef{rig/roll/ed3dgs_main}{cam_p4_psnr}{30.14}{}{1}
\resultdef{rig/roll/ed3dgs_main}{iter_ms_p50}{113}{}{1}
\resultdef{rig/roll/ed3dgs_main}{iter_ms_p95}{142}{}{1}
\resultdef{rig/roll/ed3dgs_main}{lpips}{0.075}{}{1}
\resultdef{rig/roll/ed3dgs_main}{mask_lpips}{0.110}{}{1}
\resultdef{rig/roll/ed3dgs_main}{mask_psnr}{24.02}{}{1}
\resultdef{rig/roll/ed3dgs_main}{mask_ssim}{0.759}{}{1}
\resultdef{rig/roll/ed3dgs_main}{mid_lpips}{0.073}{}{1}
\resultdef{rig/roll/ed3dgs_main}{mid_mask_lpips}{0.107}{}{1}
\resultdef{rig/roll/ed3dgs_main}{mid_mask_psnr}{24.19}{}{1}
\resultdef{rig/roll/ed3dgs_main}{mid_mask_ssim}{0.759}{}{1}
\resultdef{rig/roll/ed3dgs_main}{mid_psnr}{30.06}{}{1}
\resultdef{rig/roll/ed3dgs_main}{mid_ssim}{0.918}{}{1}
\resultdef{rig/roll/ed3dgs_main}{n_dynamic}{43690}{}{1}
\resultdef{rig/roll/ed3dgs_main}{n_static}{288234}{}{1}
\resultdef{rig/roll/ed3dgs_main}{psnr}{29.84}{}{1}
\resultdef{rig/roll/ed3dgs_main}{ssim}{0.917}{}{1}
\resultdef{rig/roll/ed3dgs_main}{train_minutes}{48}{}{1}
\resultdef{rig/roll/edmcgs}{cam_p1_psnr}{29.09}{}{1}
\resultdef{rig/roll/edmcgs}{cam_p2_psnr}{28.45}{}{1}
\resultdef{rig/roll/edmcgs}{cam_p3_psnr}{28.45}{}{1}
\resultdef{rig/roll/edmcgs}{cam_p4_psnr}{29.17}{}{1}
\resultdef{rig/roll/edmcgs}{iter_ms_p50}{20}{}{1}
\resultdef{rig/roll/edmcgs}{iter_ms_p95}{74}{}{1}
\resultdef{rig/roll/edmcgs}{lpips}{0.130}{}{1}
\resultdef{rig/roll/edmcgs}{mask_lpips}{0.175}{}{1}
\resultdef{rig/roll/edmcgs}{mask_psnr}{23.03}{}{1}
\resultdef{rig/roll/edmcgs}{mask_ssim}{0.751}{}{1}
\resultdef{rig/roll/edmcgs}{mid_lpips}{0.130}{}{1}
\resultdef{rig/roll/edmcgs}{mid_mask_lpips}{0.175}{}{1}
\resultdef{rig/roll/edmcgs}{mid_mask_psnr}{22.98}{}{1}
\resultdef{rig/roll/edmcgs}{mid_mask_ssim}{0.748}{}{1}
\resultdef{rig/roll/edmcgs}{mid_psnr}{28.78}{}{1}
\resultdef{rig/roll/edmcgs}{mid_ssim}{0.904}{}{1}
\resultdef{rig/roll/edmcgs}{n_dynamic}{34905}{}{1}
\resultdef{rig/roll/edmcgs}{n_static}{0}{}{1}
\resultdef{rig/roll/edmcgs}{psnr}{28.79}{}{1}
\resultdef{rig/roll/edmcgs}{ssim}{0.904}{}{1}
\resultdef{rig/roll/edmcgs}{train_minutes}{22}{}{1}
\resultdef{rig/roll/event4dgs}{cam_p1_psnr}{29.88}{}{1}
\resultdef{rig/roll/event4dgs}{cam_p2_psnr}{30.11}{}{1}
\resultdef{rig/roll/event4dgs}{cam_p3_psnr}{29.43}{}{1}
\resultdef{rig/roll/event4dgs}{cam_p4_psnr}{30.16}{}{1}
\resultdef{rig/roll/event4dgs}{iter_ms_p50}{228}{}{1}
\resultdef{rig/roll/event4dgs}{iter_ms_p95}{250}{}{1}
\resultdef{rig/roll/event4dgs}{lpips}{0.071}{}{1}
\resultdef{rig/roll/event4dgs}{mask_lpips}{0.105}{}{1}
\resultdef{rig/roll/event4dgs}{mask_psnr}{24.06}{}{1}
\resultdef{rig/roll/event4dgs}{mask_ssim}{0.764}{}{1}
\resultdef{rig/roll/event4dgs}{mid_lpips}{0.070}{}{1}
\resultdef{rig/roll/event4dgs}{mid_mask_lpips}{0.104}{}{1}
\resultdef{rig/roll/event4dgs}{mid_mask_psnr}{24.24}{}{1}
\resultdef{rig/roll/event4dgs}{mid_mask_ssim}{0.764}{}{1}
\resultdef{rig/roll/event4dgs}{mid_psnr}{30.12}{}{1}
\resultdef{rig/roll/event4dgs}{mid_ssim}{0.921}{}{1}
\resultdef{rig/roll/event4dgs}{n_dynamic}{0}{}{1}
\resultdef{rig/roll/event4dgs}{n_static}{286891}{}{1}
\resultdef{rig/roll/event4dgs}{psnr}{29.90}{}{1}
\resultdef{rig/roll/event4dgs}{ssim}{0.920}{}{1}
\resultdef{rig/roll/event4dgs}{train_minutes}{93}{}{1}
\resultdef{rig/roll/ours}{cam_p1_psnr}{31.60}{}{1}
\resultdef{rig/roll/ours}{cam_p2_psnr}{31.12}{}{1}
\resultdef{rig/roll/ours}{cam_p3_psnr}{30.08}{}{1}
\resultdef{rig/roll/ours}{cam_p4_psnr}{30.34}{}{1}
\resultdef{rig/roll/ours}{iter_ms_p50}{71}{}{1}
\resultdef{rig/roll/ours}{iter_ms_p95}{776}{}{1}
\resultdef{rig/roll/ours}{lpips}{0.064}{}{1}
\resultdef{rig/roll/ours}{mask_lpips}{0.090}{}{1}
\resultdef{rig/roll/ours}{mask_psnr}{25.09}{}{1}
\resultdef{rig/roll/ours}{mask_ssim}{0.782}{}{1}
\resultdef{rig/roll/ours}{mid_lpips}{0.062}{}{1}
\resultdef{rig/roll/ours}{mid_mask_lpips}{0.087}{}{1}
\resultdef{rig/roll/ours}{mid_mask_psnr}{25.11}{}{1}
\resultdef{rig/roll/ours}{mid_mask_ssim}{0.784}{}{1}
\resultdef{rig/roll/ours}{mid_psnr}{30.90}{}{1}
\resultdef{rig/roll/ours}{mid_ssim}{0.924}{}{1}
\resultdef{rig/roll/ours}{n_dynamic}{15473}{}{1}
\resultdef{rig/roll/ours}{n_static}{93715}{}{1}
\resultdef{rig/roll/ours}{psnr}{30.79}{}{1}
\resultdef{rig/roll/ours}{ssim}{0.921}{}{1}
\resultdef{rig/roll/ours}{train_minutes}{130}{}{1}
\resultdef{rig/roll/ours_S1}{cam_p1_psnr}{32.16}{}{1}
\resultdef{rig/roll/ours_S1}{cam_p2_psnr}{31.72}{}{1}
\resultdef{rig/roll/ours_S1}{cam_p3_psnr}{31.00}{}{1}
\resultdef{rig/roll/ours_S1}{cam_p4_psnr}{31.00}{}{1}
\resultdef{rig/roll/ours_S1}{iter_ms_p50}{44}{}{1}
\resultdef{rig/roll/ours_S1}{iter_ms_p95}{503}{}{1}
\resultdef{rig/roll/ours_S1}{lpips}{0.047}{}{1}
\resultdef{rig/roll/ours_S1}{mask_lpips}{0.063}{}{1}
\resultdef{rig/roll/ours_S1}{mask_psnr}{25.75}{}{1}
\resultdef{rig/roll/ours_S1}{mask_ssim}{0.801}{}{1}
\resultdef{rig/roll/ours_S1}{mid_lpips}{0.050}{}{1}
\resultdef{rig/roll/ours_S1}{mid_mask_lpips}{0.069}{}{1}
\resultdef{rig/roll/ours_S1}{mid_mask_psnr}{25.14}{}{1}
\resultdef{rig/roll/ours_S1}{mid_mask_ssim}{0.788}{}{1}
\resultdef{rig/roll/ours_S1}{mid_psnr}{30.96}{}{1}
\resultdef{rig/roll/ours_S1}{mid_ssim}{0.927}{}{1}
\resultdef{rig/roll/ours_S1}{n_dynamic}{40612}{}{1}
\resultdef{rig/roll/ours_S1}{n_static}{148095}{}{1}
\resultdef{rig/roll/ours_S1}{psnr}{31.47}{}{1}
\resultdef{rig/roll/ours_S1}{ssim}{0.930}{}{1}
\resultdef{rig/roll/ours_S1}{train_minutes}{97}{}{1}
\resultdef{rig/roll/rgbonly}{cam_p1_psnr}{25.58}{}{1}
\resultdef{rig/roll/rgbonly}{cam_p2_psnr}{25.41}{}{1}
\resultdef{rig/roll/rgbonly}{cam_p3_psnr}{23.66}{}{1}
\resultdef{rig/roll/rgbonly}{cam_p4_psnr}{25.92}{}{1}
\resultdef{rig/roll/rgbonly}{iter_ms_p50}{41}{}{1}
\resultdef{rig/roll/rgbonly}{iter_ms_p95}{105}{}{1}
\resultdef{rig/roll/rgbonly}{lpips}{0.073}{}{1}
\resultdef{rig/roll/rgbonly}{mask_lpips}{0.104}{}{1}
\resultdef{rig/roll/rgbonly}{mask_psnr}{19.50}{}{1}
\resultdef{rig/roll/rgbonly}{mask_ssim}{0.611}{}{1}
\resultdef{rig/roll/rgbonly}{mid_lpips}{0.059}{}{1}
\resultdef{rig/roll/rgbonly}{mid_mask_lpips}{0.082}{}{1}
\resultdef{rig/roll/rgbonly}{mid_mask_psnr}{20.71}{}{1}
\resultdef{rig/roll/rgbonly}{mid_mask_ssim}{0.657}{}{1}
\resultdef{rig/roll/rgbonly}{mid_psnr}{26.69}{}{1}
\resultdef{rig/roll/rgbonly}{mid_ssim}{0.889}{}{1}
\resultdef{rig/roll/rgbonly}{n_dynamic}{44762}{}{1}
\resultdef{rig/roll/rgbonly}{n_static}{149141}{}{1}
\resultdef{rig/roll/rgbonly}{psnr}{25.14}{}{1}
\resultdef{rig/roll/rgbonly}{ssim}{0.866}{}{1}
\resultdef{rig/roll/rgbonly}{train_minutes}{25}{}{1}
\resultdef{rig/roll/vfi_cbml}{cam_p1_psnr}{30.03}{}{1}
\resultdef{rig/roll/vfi_cbml}{cam_p2_psnr}{28.49}{}{1}
\resultdef{rig/roll/vfi_cbml}{cam_p3_psnr}{29.04}{}{1}
\resultdef{rig/roll/vfi_cbml}{cam_p4_psnr}{30.24}{}{1}
\resultdef{rig/roll/vfi_cbml}{lpips}{0.044}{}{1}
\resultdef{rig/roll/vfi_cbml}{mask_lpips}{0.056}{}{1}
\resultdef{rig/roll/vfi_cbml}{mask_psnr}{23.68}{}{1}
\resultdef{rig/roll/vfi_cbml}{mask_ssim}{0.782}{}{1}
\resultdef{rig/roll/vfi_cbml}{mid_lpips}{0.048}{}{1}
\resultdef{rig/roll/vfi_cbml}{mid_mask_lpips}{0.062}{}{1}
\resultdef{rig/roll/vfi_cbml}{mid_mask_psnr}{23.33}{}{1}
\resultdef{rig/roll/vfi_cbml}{mid_mask_ssim}{0.775}{}{1}
\resultdef{rig/roll/vfi_cbml}{mid_psnr}{29.16}{}{1}
\resultdef{rig/roll/vfi_cbml}{mid_ssim}{0.918}{}{1}
\resultdef{rig/roll/vfi_cbml}{psnr}{29.45}{}{1}
\resultdef{rig/roll/vfi_cbml}{ssim}{0.919}{}{1}
\resultdef{rig/roll/vfi_hold}{cam_p1_psnr}{24.34}{}{1}
\resultdef{rig/roll/vfi_hold}{cam_p2_psnr}{24.69}{}{1}
\resultdef{rig/roll/vfi_hold}{cam_p3_psnr}{24.91}{}{1}
\resultdef{rig/roll/vfi_hold}{cam_p4_psnr}{25.02}{}{1}
\resultdef{rig/roll/vfi_hold}{lpips}{0.050}{}{1}
\resultdef{rig/roll/vfi_hold}{mask_lpips}{0.080}{}{1}
\resultdef{rig/roll/vfi_hold}{mask_psnr}{18.74}{}{1}
\resultdef{rig/roll/vfi_hold}{mask_ssim}{0.657}{}{1}
\resultdef{rig/roll/vfi_hold}{mid_lpips}{0.053}{}{1}
\resultdef{rig/roll/vfi_hold}{mid_mask_lpips}{0.085}{}{1}
\resultdef{rig/roll/vfi_hold}{mid_mask_psnr}{18.00}{}{1}
\resultdef{rig/roll/vfi_hold}{mid_mask_ssim}{0.642}{}{1}
\resultdef{rig/roll/vfi_hold}{mid_psnr}{24.09}{}{1}
\resultdef{rig/roll/vfi_hold}{mid_ssim}{0.877}{}{1}
\resultdef{rig/roll/vfi_hold}{psnr}{24.74}{}{1}
\resultdef{rig/roll/vfi_hold}{ssim}{0.880}{}{1}
\resultdef{rig/roll/vfi_tl}{cam_p1_psnr}{31.39}{}{1}
\resultdef{rig/roll/vfi_tl}{cam_p2_psnr}{30.80}{}{1}
\resultdef{rig/roll/vfi_tl}{cam_p3_psnr}{31.19}{}{1}
\resultdef{rig/roll/vfi_tl}{cam_p4_psnr}{30.96}{}{1}
\resultdef{rig/roll/vfi_tl}{lpips}{0.028}{}{1}
\resultdef{rig/roll/vfi_tl}{mask_lpips}{0.040}{}{1}
\resultdef{rig/roll/vfi_tl}{mask_psnr}{25.57}{}{1}
\resultdef{rig/roll/vfi_tl}{mask_ssim}{0.793}{}{1}
\resultdef{rig/roll/vfi_tl}{mid_lpips}{0.030}{}{1}
\resultdef{rig/roll/vfi_tl}{mid_mask_lpips}{0.044}{}{1}
\resultdef{rig/roll/vfi_tl}{mid_mask_psnr}{25.17}{}{1}
\resultdef{rig/roll/vfi_tl}{mid_mask_ssim}{0.783}{}{1}
\resultdef{rig/roll/vfi_tl}{mid_psnr}{30.80}{}{1}
\resultdef{rig/roll/vfi_tl}{mid_ssim}{0.917}{}{1}
\resultdef{rig/roll/vfi_tl}{psnr}{31.09}{}{1}
\resultdef{rig/roll/vfi_tl}{ssim}{0.919}{}{1}
\resultdef{rig/roll_5hz/4dgs}{cam_p1_psnr}{27.67}{}{1}
\resultdef{rig/roll_5hz/4dgs}{cam_p2_psnr}{27.77}{}{1}
\resultdef{rig/roll_5hz/4dgs}{cam_p3_psnr}{27.36}{}{1}
\resultdef{rig/roll_5hz/4dgs}{cam_p4_psnr}{28.34}{}{1}
\resultdef{rig/roll_5hz/4dgs}{lpips}{0.097}{}{1}
\resultdef{rig/roll_5hz/4dgs}{mask_lpips}{0.119}{}{1}
\resultdef{rig/roll_5hz/4dgs}{mask_psnr}{21.93}{}{1}
\resultdef{rig/roll_5hz/4dgs}{mask_ssim}{0.729}{}{1}
\resultdef{rig/roll_5hz/4dgs}{mid_lpips}{0.096}{}{1}
\resultdef{rig/roll_5hz/4dgs}{mid_mask_lpips}{0.117}{}{1}
\resultdef{rig/roll_5hz/4dgs}{mid_mask_psnr}{22.08}{}{1}
\resultdef{rig/roll_5hz/4dgs}{mid_mask_ssim}{0.731}{}{1}
\resultdef{rig/roll_5hz/4dgs}{mid_psnr}{27.94}{}{1}
\resultdef{rig/roll_5hz/4dgs}{mid_ssim}{0.901}{}{1}
\resultdef{rig/roll_5hz/4dgs}{psnr}{27.78}{}{1}
\resultdef{rig/roll_5hz/4dgs}{ssim}{0.900}{}{1}
\resultdef{rig/roll_5hz/4dgs}{train_minutes}{34}{}{1}
\resultdef{rig/roll_5hz/def3dgs}{cam_p1_psnr}{29.61}{}{1}
\resultdef{rig/roll_5hz/def3dgs}{cam_p2_psnr}{30.80}{}{1}
\resultdef{rig/roll_5hz/def3dgs}{cam_p3_psnr}{30.62}{}{1}
\resultdef{rig/roll_5hz/def3dgs}{cam_p4_psnr}{31.29}{}{1}
\resultdef{rig/roll_5hz/def3dgs}{lpips}{0.063}{}{1}
\resultdef{rig/roll_5hz/def3dgs}{mask_lpips}{0.090}{}{1}
\resultdef{rig/roll_5hz/def3dgs}{mask_psnr}{24.75}{}{1}
\resultdef{rig/roll_5hz/def3dgs}{mask_ssim}{0.800}{}{1}
\resultdef{rig/roll_5hz/def3dgs}{mid_lpips}{0.063}{}{1}
\resultdef{rig/roll_5hz/def3dgs}{mid_mask_lpips}{0.090}{}{1}
\resultdef{rig/roll_5hz/def3dgs}{mid_mask_psnr}{24.80}{}{1}
\resultdef{rig/roll_5hz/def3dgs}{mid_mask_ssim}{0.801}{}{1}
\resultdef{rig/roll_5hz/def3dgs}{mid_psnr}{30.64}{}{1}
\resultdef{rig/roll_5hz/def3dgs}{mid_ssim}{0.931}{}{1}
\resultdef{rig/roll_5hz/def3dgs}{psnr}{30.58}{}{1}
\resultdef{rig/roll_5hz/def3dgs}{ssim}{0.930}{}{1}
\resultdef{rig/roll_5hz/def3dgs}{train_minutes}{16}{}{1}
\resultdef{rig/roll_5hz/ed3dgs}{cam_p1_psnr}{31.21}{}{1}
\resultdef{rig/roll_5hz/ed3dgs}{cam_p2_psnr}{31.33}{}{1}
\resultdef{rig/roll_5hz/ed3dgs}{cam_p3_psnr}{30.90}{}{1}
\resultdef{rig/roll_5hz/ed3dgs}{cam_p4_psnr}{31.74}{}{1}
\resultdef{rig/roll_5hz/ed3dgs}{iter_ms_p50}{85}{}{1}
\resultdef{rig/roll_5hz/ed3dgs}{iter_ms_p95}{127}{}{1}
\resultdef{rig/roll_5hz/ed3dgs}{lpips}{0.072}{}{1}
\resultdef{rig/roll_5hz/ed3dgs}{mask_lpips}{0.104}{}{1}
\resultdef{rig/roll_5hz/ed3dgs}{mask_psnr}{25.57}{}{1}
\resultdef{rig/roll_5hz/ed3dgs}{mask_ssim}{0.791}{}{1}
\resultdef{rig/roll_5hz/ed3dgs}{mid_lpips}{0.072}{}{1}
\resultdef{rig/roll_5hz/ed3dgs}{mid_mask_lpips}{0.104}{}{1}
\resultdef{rig/roll_5hz/ed3dgs}{mid_mask_psnr}{25.66}{}{1}
\resultdef{rig/roll_5hz/ed3dgs}{mid_mask_ssim}{0.793}{}{1}
\resultdef{rig/roll_5hz/ed3dgs}{mid_psnr}{31.39}{}{1}
\resultdef{rig/roll_5hz/ed3dgs}{mid_ssim}{0.927}{}{1}
\resultdef{rig/roll_5hz/ed3dgs}{n_dynamic}{42706}{}{1}
\resultdef{rig/roll_5hz/ed3dgs}{n_static}{276417}{}{1}
\resultdef{rig/roll_5hz/ed3dgs}{psnr}{31.30}{}{1}
\resultdef{rig/roll_5hz/ed3dgs}{ssim}{0.926}{}{1}
\resultdef{rig/roll_5hz/ed3dgs}{train_minutes}{45}{}{1}
\resultdef{rig/roll_5hz/ed3dgs_guard}{cam_p1_psnr}{31.41}{}{1}
\resultdef{rig/roll_5hz/ed3dgs_guard}{cam_p2_psnr}{31.45}{}{1}
\resultdef{rig/roll_5hz/ed3dgs_guard}{cam_p3_psnr}{30.91}{}{1}
\resultdef{rig/roll_5hz/ed3dgs_guard}{cam_p4_psnr}{31.76}{}{1}
\resultdef{rig/roll_5hz/ed3dgs_guard}{iter_ms_p50}{95}{}{1}
\resultdef{rig/roll_5hz/ed3dgs_guard}{iter_ms_p95}{123}{}{1}
\resultdef{rig/roll_5hz/ed3dgs_guard}{lpips}{0.071}{}{1}
\resultdef{rig/roll_5hz/ed3dgs_guard}{mask_lpips}{0.102}{}{1}
\resultdef{rig/roll_5hz/ed3dgs_guard}{mask_psnr}{25.67}{}{1}
\resultdef{rig/roll_5hz/ed3dgs_guard}{mask_ssim}{0.794}{}{1}
\resultdef{rig/roll_5hz/ed3dgs_guard}{mid_lpips}{0.071}{}{1}
\resultdef{rig/roll_5hz/ed3dgs_guard}{mid_mask_lpips}{0.102}{}{1}
\resultdef{rig/roll_5hz/ed3dgs_guard}{mid_mask_psnr}{25.74}{}{1}
\resultdef{rig/roll_5hz/ed3dgs_guard}{mid_mask_ssim}{0.794}{}{1}
\resultdef{rig/roll_5hz/ed3dgs_guard}{mid_psnr}{31.46}{}{1}
\resultdef{rig/roll_5hz/ed3dgs_guard}{mid_ssim}{0.927}{}{1}
\resultdef{rig/roll_5hz/ed3dgs_guard}{n_dynamic}{45311}{}{1}
\resultdef{rig/roll_5hz/ed3dgs_guard}{n_static}{289232}{}{1}
\resultdef{rig/roll_5hz/ed3dgs_guard}{psnr}{31.38}{}{1}
\resultdef{rig/roll_5hz/ed3dgs_guard}{ssim}{0.927}{}{1}
\resultdef{rig/roll_5hz/ed3dgs_guard}{train_minutes}{43}{}{1}
\resultdef{rig/roll_5hz/ed3dgs_main}{cam_p1_psnr}{31.21}{}{1}
\resultdef{rig/roll_5hz/ed3dgs_main}{cam_p2_psnr}{31.33}{}{1}
\resultdef{rig/roll_5hz/ed3dgs_main}{cam_p3_psnr}{30.90}{}{1}
\resultdef{rig/roll_5hz/ed3dgs_main}{cam_p4_psnr}{31.74}{}{1}
\resultdef{rig/roll_5hz/ed3dgs_main}{iter_ms_p50}{85}{}{1}
\resultdef{rig/roll_5hz/ed3dgs_main}{iter_ms_p95}{127}{}{1}
\resultdef{rig/roll_5hz/ed3dgs_main}{lpips}{0.072}{}{1}
\resultdef{rig/roll_5hz/ed3dgs_main}{mask_lpips}{0.104}{}{1}
\resultdef{rig/roll_5hz/ed3dgs_main}{mask_psnr}{25.57}{}{1}
\resultdef{rig/roll_5hz/ed3dgs_main}{mask_ssim}{0.791}{}{1}
\resultdef{rig/roll_5hz/ed3dgs_main}{mid_lpips}{0.072}{}{1}
\resultdef{rig/roll_5hz/ed3dgs_main}{mid_mask_lpips}{0.104}{}{1}
\resultdef{rig/roll_5hz/ed3dgs_main}{mid_mask_psnr}{25.66}{}{1}
\resultdef{rig/roll_5hz/ed3dgs_main}{mid_mask_ssim}{0.793}{}{1}
\resultdef{rig/roll_5hz/ed3dgs_main}{mid_psnr}{31.39}{}{1}
\resultdef{rig/roll_5hz/ed3dgs_main}{mid_ssim}{0.927}{}{1}
\resultdef{rig/roll_5hz/ed3dgs_main}{n_dynamic}{42706}{}{1}
\resultdef{rig/roll_5hz/ed3dgs_main}{n_static}{276417}{}{1}
\resultdef{rig/roll_5hz/ed3dgs_main}{psnr}{31.30}{}{1}
\resultdef{rig/roll_5hz/ed3dgs_main}{ssim}{0.926}{}{1}
\resultdef{rig/roll_5hz/ed3dgs_main}{train_minutes}{45}{}{1}
\resultdef{rig/roll_5hz/edmcgs}{cam_p1_psnr}{30.71}{}{1}
\resultdef{rig/roll_5hz/edmcgs}{cam_p2_psnr}{30.45}{}{1}
\resultdef{rig/roll_5hz/edmcgs}{cam_p3_psnr}{29.79}{}{1}
\resultdef{rig/roll_5hz/edmcgs}{cam_p4_psnr}{30.48}{}{1}
\resultdef{rig/roll_5hz/edmcgs}{iter_ms_p50}{27}{}{1}
\resultdef{rig/roll_5hz/edmcgs}{iter_ms_p95}{85}{}{1}
\resultdef{rig/roll_5hz/edmcgs}{lpips}{0.119}{}{1}
\resultdef{rig/roll_5hz/edmcgs}{mask_lpips}{0.147}{}{1}
\resultdef{rig/roll_5hz/edmcgs}{mask_psnr}{24.80}{}{1}
\resultdef{rig/roll_5hz/edmcgs}{mask_ssim}{0.779}{}{1}
\resultdef{rig/roll_5hz/edmcgs}{mid_lpips}{0.119}{}{1}
\resultdef{rig/roll_5hz/edmcgs}{mid_mask_lpips}{0.147}{}{1}
\resultdef{rig/roll_5hz/edmcgs}{mid_mask_psnr}{24.88}{}{1}
\resultdef{rig/roll_5hz/edmcgs}{mid_mask_ssim}{0.780}{}{1}
\resultdef{rig/roll_5hz/edmcgs}{mid_psnr}{30.44}{}{1}
\resultdef{rig/roll_5hz/edmcgs}{mid_ssim}{0.910}{}{1}
\resultdef{rig/roll_5hz/edmcgs}{n_dynamic}{36397}{}{1}
\resultdef{rig/roll_5hz/edmcgs}{n_static}{0}{}{1}
\resultdef{rig/roll_5hz/edmcgs}{psnr}{30.36}{}{1}
\resultdef{rig/roll_5hz/edmcgs}{ssim}{0.910}{}{1}
\resultdef{rig/roll_5hz/edmcgs}{train_minutes}{29}{}{1}
\resultdef{rig/roll_5hz/event4dgs}{cam_p1_psnr}{30.90}{}{1}
\resultdef{rig/roll_5hz/event4dgs}{cam_p2_psnr}{30.96}{}{1}
\resultdef{rig/roll_5hz/event4dgs}{cam_p3_psnr}{30.54}{}{1}
\resultdef{rig/roll_5hz/event4dgs}{cam_p4_psnr}{31.07}{}{1}
\resultdef{rig/roll_5hz/event4dgs}{iter_ms_p50}{397}{}{1}
\resultdef{rig/roll_5hz/event4dgs}{iter_ms_p95}{458}{}{1}
\resultdef{rig/roll_5hz/event4dgs}{lpips}{0.071}{}{1}
\resultdef{rig/roll_5hz/event4dgs}{mask_lpips}{0.103}{}{1}
\resultdef{rig/roll_5hz/event4dgs}{mask_psnr}{25.10}{}{1}
\resultdef{rig/roll_5hz/event4dgs}{mask_ssim}{0.791}{}{1}
\resultdef{rig/roll_5hz/event4dgs}{mid_lpips}{0.071}{}{1}
\resultdef{rig/roll_5hz/event4dgs}{mid_mask_lpips}{0.102}{}{1}
\resultdef{rig/roll_5hz/event4dgs}{mid_mask_psnr}{25.18}{}{1}
\resultdef{rig/roll_5hz/event4dgs}{mid_mask_ssim}{0.791}{}{1}
\resultdef{rig/roll_5hz/event4dgs}{mid_psnr}{30.95}{}{1}
\resultdef{rig/roll_5hz/event4dgs}{mid_ssim}{0.927}{}{1}
\resultdef{rig/roll_5hz/event4dgs}{n_dynamic}{0}{}{1}
\resultdef{rig/roll_5hz/event4dgs}{n_static}{277062}{}{1}
\resultdef{rig/roll_5hz/event4dgs}{psnr}{30.87}{}{1}
\resultdef{rig/roll_5hz/event4dgs}{ssim}{0.927}{}{1}
\resultdef{rig/roll_5hz/event4dgs}{train_minutes}{163}{}{1}
\resultdef{rig/roll_5hz/ours_S1}{cam_p1_psnr}{33.51}{}{1}
\resultdef{rig/roll_5hz/ours_S1}{cam_p2_psnr}{33.10}{}{1}
\resultdef{rig/roll_5hz/ours_S1}{cam_p3_psnr}{32.42}{}{1}
\resultdef{rig/roll_5hz/ours_S1}{cam_p4_psnr}{32.25}{}{1}
\resultdef{rig/roll_5hz/ours_S1}{iter_ms_p50}{19}{}{1}
\resultdef{rig/roll_5hz/ours_S1}{iter_ms_p95}{284}{}{1}
\resultdef{rig/roll_5hz/ours_S1}{lpips}{0.045}{}{1}
\resultdef{rig/roll_5hz/ours_S1}{mask_lpips}{0.059}{}{1}
\resultdef{rig/roll_5hz/ours_S1}{mask_psnr}{27.30}{}{1}
\resultdef{rig/roll_5hz/ours_S1}{mask_ssim}{0.835}{}{1}
\resultdef{rig/roll_5hz/ours_S1}{mid_lpips}{0.045}{}{1}
\resultdef{rig/roll_5hz/ours_S1}{mid_mask_lpips}{0.058}{}{1}
\resultdef{rig/roll_5hz/ours_S1}{mid_mask_psnr}{27.52}{}{1}
\resultdef{rig/roll_5hz/ours_S1}{mid_mask_ssim}{0.839}{}{1}
\resultdef{rig/roll_5hz/ours_S1}{mid_psnr}{33.04}{}{1}
\resultdef{rig/roll_5hz/ours_S1}{mid_ssim}{0.940}{}{1}
\resultdef{rig/roll_5hz/ours_S1}{n_dynamic}{43314}{}{1}
\resultdef{rig/roll_5hz/ours_S1}{n_static}{149558}{}{1}
\resultdef{rig/roll_5hz/ours_S1}{psnr}{32.82}{}{1}
\resultdef{rig/roll_5hz/ours_S1}{ssim}{0.938}{}{1}
\resultdef{rig/roll_5hz/ours_S1}{train_minutes}{54}{}{1}
\resultdef{rig/roll_5hz/rgbonly}{cam_p1_psnr}{30.95}{}{1}
\resultdef{rig/roll_5hz/rgbonly}{cam_p2_psnr}{30.55}{}{1}
\resultdef{rig/roll_5hz/rgbonly}{cam_p3_psnr}{28.82}{}{1}
\resultdef{rig/roll_5hz/rgbonly}{cam_p4_psnr}{30.42}{}{1}
\resultdef{rig/roll_5hz/rgbonly}{iter_ms_p50}{18}{}{1}
\resultdef{rig/roll_5hz/rgbonly}{iter_ms_p95}{22}{}{1}
\resultdef{rig/roll_5hz/rgbonly}{lpips}{0.044}{}{1}
\resultdef{rig/roll_5hz/rgbonly}{mask_lpips}{0.054}{}{1}
\resultdef{rig/roll_5hz/rgbonly}{mask_psnr}{24.38}{}{1}
\resultdef{rig/roll_5hz/rgbonly}{mask_ssim}{0.776}{}{1}
\resultdef{rig/roll_5hz/rgbonly}{mid_lpips}{0.043}{}{1}
\resultdef{rig/roll_5hz/rgbonly}{mid_mask_lpips}{0.053}{}{1}
\resultdef{rig/roll_5hz/rgbonly}{mid_mask_psnr}{24.53}{}{1}
\resultdef{rig/roll_5hz/rgbonly}{mid_mask_ssim}{0.781}{}{1}
\resultdef{rig/roll_5hz/rgbonly}{mid_psnr}{30.37}{}{1}
\resultdef{rig/roll_5hz/rgbonly}{mid_ssim}{0.924}{}{1}
\resultdef{rig/roll_5hz/rgbonly}{n_dynamic}{45461}{}{1}
\resultdef{rig/roll_5hz/rgbonly}{n_static}{156098}{}{1}
\resultdef{rig/roll_5hz/rgbonly}{psnr}{30.18}{}{1}
\resultdef{rig/roll_5hz/rgbonly}{ssim}{0.922}{}{1}
\resultdef{rig/roll_5hz/rgbonly}{train_minutes}{9}{}{1}
\resultdef{rig/roll_5hz/vfi_cbml}{cam_p1_psnr}{31.37}{}{1}
\resultdef{rig/roll_5hz/vfi_cbml}{cam_p2_psnr}{29.75}{}{1}
\resultdef{rig/roll_5hz/vfi_cbml}{cam_p3_psnr}{30.74}{}{1}
\resultdef{rig/roll_5hz/vfi_cbml}{cam_p4_psnr}{31.43}{}{1}
\resultdef{rig/roll_5hz/vfi_cbml}{lpips}{0.038}{}{1}
\resultdef{rig/roll_5hz/vfi_cbml}{mask_lpips}{0.047}{}{1}
\resultdef{rig/roll_5hz/vfi_cbml}{mask_psnr}{25.28}{}{1}
\resultdef{rig/roll_5hz/vfi_cbml}{mask_ssim}{0.816}{}{1}
\resultdef{rig/roll_5hz/vfi_cbml}{mid_lpips}{0.039}{}{1}
\resultdef{rig/roll_5hz/vfi_cbml}{mid_mask_lpips}{0.048}{}{1}
\resultdef{rig/roll_5hz/vfi_cbml}{mid_mask_psnr}{25.07}{}{1}
\resultdef{rig/roll_5hz/vfi_cbml}{mid_mask_ssim}{0.813}{}{1}
\resultdef{rig/roll_5hz/vfi_cbml}{mid_psnr}{30.68}{}{1}
\resultdef{rig/roll_5hz/vfi_cbml}{mid_ssim}{0.929}{}{1}
\resultdef{rig/roll_5hz/vfi_cbml}{psnr}{30.82}{}{1}
\resultdef{rig/roll_5hz/vfi_cbml}{ssim}{0.929}{}{1}
\resultdef{rig/roll_5hz/vfi_hold}{cam_p1_psnr}{26.74}{}{1}
\resultdef{rig/roll_5hz/vfi_hold}{cam_p2_psnr}{27.11}{}{1}
\resultdef{rig/roll_5hz/vfi_hold}{cam_p3_psnr}{27.40}{}{1}
\resultdef{rig/roll_5hz/vfi_hold}{cam_p4_psnr}{27.03}{}{1}
\resultdef{rig/roll_5hz/vfi_hold}{lpips}{0.030}{}{1}
\resultdef{rig/roll_5hz/vfi_hold}{mask_lpips}{0.045}{}{1}
\resultdef{rig/roll_5hz/vfi_hold}{mask_psnr}{21.21}{}{1}
\resultdef{rig/roll_5hz/vfi_hold}{mask_ssim}{0.709}{}{1}
\resultdef{rig/roll_5hz/vfi_hold}{mid_lpips}{0.031}{}{1}
\resultdef{rig/roll_5hz/vfi_hold}{mid_mask_lpips}{0.046}{}{1}
\resultdef{rig/roll_5hz/vfi_hold}{mid_mask_psnr}{20.87}{}{1}
\resultdef{rig/roll_5hz/vfi_hold}{mid_mask_ssim}{0.702}{}{1}
\resultdef{rig/roll_5hz/vfi_hold}{mid_psnr}{26.80}{}{1}
\resultdef{rig/roll_5hz/vfi_hold}{mid_ssim}{0.893}{}{1}
\resultdef{rig/roll_5hz/vfi_hold}{psnr}{27.07}{}{1}
\resultdef{rig/roll_5hz/vfi_hold}{ssim}{0.894}{}{1}
\resultdef{rig/roll_5hz/vfi_tl}{cam_p1_psnr}{33.30}{}{1}
\resultdef{rig/roll_5hz/vfi_tl}{cam_p2_psnr}{32.98}{}{1}
\resultdef{rig/roll_5hz/vfi_tl}{cam_p3_psnr}{33.40}{}{1}
\resultdef{rig/roll_5hz/vfi_tl}{cam_p4_psnr}{32.42}{}{1}
\resultdef{rig/roll_5hz/vfi_tl}{lpips}{0.021}{}{1}
\resultdef{rig/roll_5hz/vfi_tl}{mask_lpips}{0.029}{}{1}
\resultdef{rig/roll_5hz/vfi_tl}{mask_psnr}{27.95}{}{1}
\resultdef{rig/roll_5hz/vfi_tl}{mask_ssim}{0.839}{}{1}
\resultdef{rig/roll_5hz/vfi_tl}{mid_lpips}{0.021}{}{1}
\resultdef{rig/roll_5hz/vfi_tl}{mid_mask_lpips}{0.029}{}{1}
\resultdef{rig/roll_5hz/vfi_tl}{mid_mask_psnr}{27.82}{}{1}
\resultdef{rig/roll_5hz/vfi_tl}{mid_mask_ssim}{0.837}{}{1}
\resultdef{rig/roll_5hz/vfi_tl}{mid_psnr}{32.95}{}{1}
\resultdef{rig/roll_5hz/vfi_tl}{mid_ssim}{0.932}{}{1}
\resultdef{rig/roll_5hz/vfi_tl}{psnr}{33.03}{}{1}
\resultdef{rig/roll_5hz/vfi_tl}{ssim}{0.932}{}{1}
\resultdef{rig/w16/4dgs}{cam_p1_psnr}{31.95}{}{1}
\resultdef{rig/w16/4dgs}{cam_p2_psnr}{34.05}{}{1}
\resultdef{rig/w16/4dgs}{cam_p3_psnr}{31.99}{}{1}
\resultdef{rig/w16/4dgs}{cam_p4_psnr}{30.37}{}{1}
\resultdef{rig/w16/4dgs}{lpips}{0.094}{}{1}
\resultdef{rig/w16/4dgs}{mask_lpips}{0.095}{}{1}
\resultdef{rig/w16/4dgs}{mask_psnr}{24.81}{}{1}
\resultdef{rig/w16/4dgs}{mask_ssim}{0.738}{}{1}
\resultdef{rig/w16/4dgs}{mid_lpips}{0.094}{}{1}
\resultdef{rig/w16/4dgs}{mid_mask_lpips}{0.097}{}{1}
\resultdef{rig/w16/4dgs}{mid_mask_psnr}{24.07}{}{1}
\resultdef{rig/w16/4dgs}{mid_mask_ssim}{0.717}{}{1}
\resultdef{rig/w16/4dgs}{mid_psnr}{31.60}{}{1}
\resultdef{rig/w16/4dgs}{mid_ssim}{0.912}{}{1}
\resultdef{rig/w16/4dgs}{psnr}{32.09}{}{1}
\resultdef{rig/w16/4dgs}{ssim}{0.914}{}{1}
\resultdef{rig/w16/4dgs}{train_minutes}{23}{}{1}
\resultdef{rig/w16/abl_RawSF}{cam_p1_psnr}{36.37}{}{1}
\resultdef{rig/w16/abl_RawSF}{cam_p2_psnr}{37.22}{}{1}
\resultdef{rig/w16/abl_RawSF}{cam_p3_psnr}{37.20}{}{1}
\resultdef{rig/w16/abl_RawSF}{cam_p4_psnr}{34.99}{}{1}
\resultdef{rig/w16/abl_RawSF}{iter_ms_p50}{33}{}{1}
\resultdef{rig/w16/abl_RawSF}{iter_ms_p95}{210}{}{1}
\resultdef{rig/w16/abl_RawSF}{lpips}{0.064}{}{1}
\resultdef{rig/w16/abl_RawSF}{mask_lpips}{0.057}{}{1}
\resultdef{rig/w16/abl_RawSF}{mask_psnr}{30.52}{}{1}
\resultdef{rig/w16/abl_RawSF}{mask_ssim}{0.868}{}{1}
\resultdef{rig/w16/abl_RawSF}{mid_lpips}{0.065}{}{1}
\resultdef{rig/w16/abl_RawSF}{mid_mask_lpips}{0.057}{}{1}
\resultdef{rig/w16/abl_RawSF}{mid_mask_psnr}{30.29}{}{1}
\resultdef{rig/w16/abl_RawSF}{mid_mask_ssim}{0.866}{}{1}
\resultdef{rig/w16/abl_RawSF}{mid_psnr}{36.36}{}{1}
\resultdef{rig/w16/abl_RawSF}{mid_ssim}{0.948}{}{1}
\resultdef{rig/w16/abl_RawSF}{n_dynamic}{38507}{}{1}
\resultdef{rig/w16/abl_RawSF}{n_static}{140532}{}{1}
\resultdef{rig/w16/abl_RawSF}{psnr}{36.45}{}{1}
\resultdef{rig/w16/abl_RawSF}{ssim}{0.948}{}{1}
\resultdef{rig/w16/abl_RawSF}{train_minutes}{44}{}{1}
\resultdef{rig/w16/abl_RawSL}{cam_p1_psnr}{36.64}{}{1}
\resultdef{rig/w16/abl_RawSL}{cam_p2_psnr}{37.43}{}{1}
\resultdef{rig/w16/abl_RawSL}{cam_p3_psnr}{37.44}{}{1}
\resultdef{rig/w16/abl_RawSL}{cam_p4_psnr}{35.52}{}{1}
\resultdef{rig/w16/abl_RawSL}{iter_ms_p50}{32}{}{1}
\resultdef{rig/w16/abl_RawSL}{iter_ms_p95}{497}{}{1}
\resultdef{rig/w16/abl_RawSL}{lpips}{0.061}{}{1}
\resultdef{rig/w16/abl_RawSL}{mask_lpips}{0.051}{}{1}
\resultdef{rig/w16/abl_RawSL}{mask_psnr}{31.06}{}{1}
\resultdef{rig/w16/abl_RawSL}{mask_ssim}{0.875}{}{1}
\resultdef{rig/w16/abl_RawSL}{mid_lpips}{0.061}{}{1}
\resultdef{rig/w16/abl_RawSL}{mid_mask_lpips}{0.052}{}{1}
\resultdef{rig/w16/abl_RawSL}{mid_mask_psnr}{30.74}{}{1}
\resultdef{rig/w16/abl_RawSL}{mid_mask_ssim}{0.873}{}{1}
\resultdef{rig/w16/abl_RawSL}{mid_psnr}{36.66}{}{1}
\resultdef{rig/w16/abl_RawSL}{mid_ssim}{0.949}{}{1}
\resultdef{rig/w16/abl_RawSL}{n_dynamic}{38524}{}{1}
\resultdef{rig/w16/abl_RawSL}{n_static}{140540}{}{1}
\resultdef{rig/w16/abl_RawSL}{psnr}{36.76}{}{1}
\resultdef{rig/w16/abl_RawSL}{ssim}{0.949}{}{1}
\resultdef{rig/w16/abl_RawSL}{train_minutes}{97}{}{1}
\resultdef{rig/w16/abl_SF}{cam_p1_psnr}{37.44}{}{1}
\resultdef{rig/w16/abl_SF}{cam_p2_psnr}{38.02}{}{1}
\resultdef{rig/w16/abl_SF}{cam_p3_psnr}{38.13}{}{1}
\resultdef{rig/w16/abl_SF}{cam_p4_psnr}{36.02}{}{1}
\resultdef{rig/w16/abl_SF}{iter_ms_p50}{39}{}{1}
\resultdef{rig/w16/abl_SF}{iter_ms_p95}{248}{}{1}
\resultdef{rig/w16/abl_SF}{lpips}{0.062}{}{1}
\resultdef{rig/w16/abl_SF}{mask_lpips}{0.050}{}{1}
\resultdef{rig/w16/abl_SF}{mask_psnr}{31.98}{}{1}
\resultdef{rig/w16/abl_SF}{mask_ssim}{0.897}{}{1}
\resultdef{rig/w16/abl_SF}{mid_lpips}{0.062}{}{1}
\resultdef{rig/w16/abl_SF}{mid_mask_lpips}{0.051}{}{1}
\resultdef{rig/w16/abl_SF}{mid_mask_psnr}{31.69}{}{1}
\resultdef{rig/w16/abl_SF}{mid_mask_ssim}{0.894}{}{1}
\resultdef{rig/w16/abl_SF}{mid_psnr}{37.30}{}{1}
\resultdef{rig/w16/abl_SF}{mid_ssim}{0.952}{}{1}
\resultdef{rig/w16/abl_SF}{n_dynamic}{39229}{}{1}
\resultdef{rig/w16/abl_SF}{n_static}{141218}{}{1}
\resultdef{rig/w16/abl_SF}{psnr}{37.40}{}{1}
\resultdef{rig/w16/abl_SF}{ssim}{0.953}{}{1}
\resultdef{rig/w16/abl_SF}{train_minutes}{52}{}{1}
\resultdef{rig/w16/abl_ctl}{cam_p1_psnr}{37.43}{}{1}
\resultdef{rig/w16/abl_ctl}{cam_p2_psnr}{38.03}{}{1}
\resultdef{rig/w16/abl_ctl}{cam_p3_psnr}{38.16}{}{1}
\resultdef{rig/w16/abl_ctl}{cam_p4_psnr}{36.31}{}{1}
\resultdef{rig/w16/abl_ctl}{iter_ms_p50}{34}{}{1}
\resultdef{rig/w16/abl_ctl}{iter_ms_p95}{517}{}{1}
\resultdef{rig/w16/abl_ctl}{lpips}{0.060}{}{1}
\resultdef{rig/w16/abl_ctl}{mask_lpips}{0.047}{}{1}
\resultdef{rig/w16/abl_ctl}{mask_psnr}{32.22}{}{1}
\resultdef{rig/w16/abl_ctl}{mask_ssim}{0.900}{}{1}
\resultdef{rig/w16/abl_ctl}{mid_lpips}{0.060}{}{1}
\resultdef{rig/w16/abl_ctl}{mid_mask_lpips}{0.047}{}{1}
\resultdef{rig/w16/abl_ctl}{mid_mask_psnr}{31.92}{}{1}
\resultdef{rig/w16/abl_ctl}{mid_mask_ssim}{0.898}{}{1}
\resultdef{rig/w16/abl_ctl}{mid_psnr}{37.39}{}{1}
\resultdef{rig/w16/abl_ctl}{mid_ssim}{0.953}{}{1}
\resultdef{rig/w16/abl_ctl}{n_dynamic}{38868}{}{1}
\resultdef{rig/w16/abl_ctl}{n_static}{145047}{}{1}
\resultdef{rig/w16/abl_ctl}{psnr}{37.48}{}{1}
\resultdef{rig/w16/abl_ctl}{ssim}{0.953}{}{1}
\resultdef{rig/w16/abl_ctl}{train_minutes}{101}{}{1}
\resultdef{rig/w16/def3dgs}{cam_p1_psnr}{35.85}{}{1}
\resultdef{rig/w16/def3dgs}{cam_p2_psnr}{36.44}{}{1}
\resultdef{rig/w16/def3dgs}{cam_p3_psnr}{36.73}{}{1}
\resultdef{rig/w16/def3dgs}{cam_p4_psnr}{35.12}{}{1}
\resultdef{rig/w16/def3dgs}{lpips}{0.064}{}{1}
\resultdef{rig/w16/def3dgs}{mask_lpips}{0.054}{}{1}
\resultdef{rig/w16/def3dgs}{mask_psnr}{29.95}{}{1}
\resultdef{rig/w16/def3dgs}{mask_ssim}{0.856}{}{1}
\resultdef{rig/w16/def3dgs}{mid_lpips}{0.064}{}{1}
\resultdef{rig/w16/def3dgs}{mid_mask_lpips}{0.054}{}{1}
\resultdef{rig/w16/def3dgs}{mid_mask_psnr}{29.67}{}{1}
\resultdef{rig/w16/def3dgs}{mid_mask_ssim}{0.852}{}{1}
\resultdef{rig/w16/def3dgs}{mid_psnr}{35.94}{}{1}
\resultdef{rig/w16/def3dgs}{mid_ssim}{0.946}{}{1}
\resultdef{rig/w16/def3dgs}{psnr}{36.03}{}{1}
\resultdef{rig/w16/def3dgs}{ssim}{0.946}{}{1}
\resultdef{rig/w16/def3dgs}{train_minutes}{11}{}{1}
\resultdef{rig/w16/ed3dgs_collapsed}{cam_p1_psnr}{33.21}{}{1}
\resultdef{rig/w16/ed3dgs_collapsed}{cam_p2_psnr}{34.85}{}{1}
\resultdef{rig/w16/ed3dgs_collapsed}{cam_p3_psnr}{33.97}{}{1}
\resultdef{rig/w16/ed3dgs_collapsed}{cam_p4_psnr}{29.18}{}{1}
\resultdef{rig/w16/ed3dgs_collapsed}{iter_ms_p50}{106}{}{1}
\resultdef{rig/w16/ed3dgs_collapsed}{iter_ms_p95}{167}{}{1}
\resultdef{rig/w16/ed3dgs_collapsed}{lpips}{0.093}{}{1}
\resultdef{rig/w16/ed3dgs_collapsed}{mask_lpips}{0.125}{}{1}
\resultdef{rig/w16/ed3dgs_collapsed}{mask_psnr}{25.41}{}{1}
\resultdef{rig/w16/ed3dgs_collapsed}{mask_ssim}{0.785}{}{1}
\resultdef{rig/w16/ed3dgs_collapsed}{mid_lpips}{0.093}{}{1}
\resultdef{rig/w16/ed3dgs_collapsed}{mid_mask_lpips}{0.125}{}{1}
\resultdef{rig/w16/ed3dgs_collapsed}{mid_mask_psnr}{25.30}{}{1}
\resultdef{rig/w16/ed3dgs_collapsed}{mid_mask_ssim}{0.783}{}{1}
\resultdef{rig/w16/ed3dgs_collapsed}{mid_psnr}{32.78}{}{1}
\resultdef{rig/w16/ed3dgs_collapsed}{mid_ssim}{0.933}{}{1}
\resultdef{rig/w16/ed3dgs_collapsed}{n_dynamic}{20918}{}{1}
\resultdef{rig/w16/ed3dgs_collapsed}{n_static}{273075}{}{1}
\resultdef{rig/w16/ed3dgs_collapsed}{psnr}{32.80}{}{1}
\resultdef{rig/w16/ed3dgs_collapsed}{ssim}{0.933}{}{1}
\resultdef{rig/w16/ed3dgs_collapsed}{train_minutes}{70}{}{1}
\resultdef{rig/w16/ed3dgs_guard}{cam_p1_psnr}{36.25}{}{1}
\resultdef{rig/w16/ed3dgs_guard}{cam_p2_psnr}{36.57}{}{1}
\resultdef{rig/w16/ed3dgs_guard}{cam_p3_psnr}{36.80}{}{1}
\resultdef{rig/w16/ed3dgs_guard}{cam_p4_psnr}{34.86}{}{1}
\resultdef{rig/w16/ed3dgs_guard}{iter_ms_p50}{63}{}{1}
\resultdef{rig/w16/ed3dgs_guard}{iter_ms_p95}{110}{}{1}
\resultdef{rig/w16/ed3dgs_guard}{lpips}{0.077}{}{1}
\resultdef{rig/w16/ed3dgs_guard}{mask_lpips}{0.085}{}{1}
\resultdef{rig/w16/ed3dgs_guard}{mask_psnr}{29.91}{}{1}
\resultdef{rig/w16/ed3dgs_guard}{mask_ssim}{0.858}{}{1}
\resultdef{rig/w16/ed3dgs_guard}{mid_lpips}{0.077}{}{1}
\resultdef{rig/w16/ed3dgs_guard}{mid_mask_lpips}{0.086}{}{1}
\resultdef{rig/w16/ed3dgs_guard}{mid_mask_psnr}{29.71}{}{1}
\resultdef{rig/w16/ed3dgs_guard}{mid_mask_ssim}{0.855}{}{1}
\resultdef{rig/w16/ed3dgs_guard}{mid_psnr}{36.06}{}{1}
\resultdef{rig/w16/ed3dgs_guard}{mid_ssim}{0.946}{}{1}
\resultdef{rig/w16/ed3dgs_guard}{n_dynamic}{23064}{}{1}
\resultdef{rig/w16/ed3dgs_guard}{n_static}{314175}{}{1}
\resultdef{rig/w16/ed3dgs_guard}{psnr}{36.12}{}{1}
\resultdef{rig/w16/ed3dgs_guard}{ssim}{0.946}{}{1}
\resultdef{rig/w16/ed3dgs_guard}{train_minutes}{46}{}{1}
\resultdef{rig/w16/ed3dgs_main}{cam_p1_psnr}{36.25}{}{1}
\resultdef{rig/w16/ed3dgs_main}{cam_p2_psnr}{36.57}{}{1}
\resultdef{rig/w16/ed3dgs_main}{cam_p3_psnr}{36.80}{}{1}
\resultdef{rig/w16/ed3dgs_main}{cam_p4_psnr}{34.86}{}{1}
\resultdef{rig/w16/ed3dgs_main}{iter_ms_p50}{63}{}{1}
\resultdef{rig/w16/ed3dgs_main}{iter_ms_p95}{110}{}{1}
\resultdef{rig/w16/ed3dgs_main}{lpips}{0.077}{}{1}
\resultdef{rig/w16/ed3dgs_main}{mask_lpips}{0.085}{}{1}
\resultdef{rig/w16/ed3dgs_main}{mask_psnr}{29.91}{}{1}
\resultdef{rig/w16/ed3dgs_main}{mask_ssim}{0.858}{}{1}
\resultdef{rig/w16/ed3dgs_main}{mid_lpips}{0.077}{}{1}
\resultdef{rig/w16/ed3dgs_main}{mid_mask_lpips}{0.086}{}{1}
\resultdef{rig/w16/ed3dgs_main}{mid_mask_psnr}{29.71}{}{1}
\resultdef{rig/w16/ed3dgs_main}{mid_mask_ssim}{0.855}{}{1}
\resultdef{rig/w16/ed3dgs_main}{mid_psnr}{36.06}{}{1}
\resultdef{rig/w16/ed3dgs_main}{mid_ssim}{0.946}{}{1}
\resultdef{rig/w16/ed3dgs_main}{n_dynamic}{23064}{}{1}
\resultdef{rig/w16/ed3dgs_main}{n_static}{314175}{}{1}
\resultdef{rig/w16/ed3dgs_main}{psnr}{36.12}{}{1}
\resultdef{rig/w16/ed3dgs_main}{ssim}{0.946}{}{1}
\resultdef{rig/w16/ed3dgs_main}{train_minutes}{46}{}{1}
\resultdef{rig/w16/edmcgs}{cam_p1_psnr}{35.08}{}{1}
\resultdef{rig/w16/edmcgs}{cam_p2_psnr}{35.60}{}{1}
\resultdef{rig/w16/edmcgs}{cam_p3_psnr}{36.01}{}{1}
\resultdef{rig/w16/edmcgs}{cam_p4_psnr}{33.64}{}{1}
\resultdef{rig/w16/edmcgs}{iter_ms_p50}{34}{}{1}
\resultdef{rig/w16/edmcgs}{iter_ms_p95}{129}{}{1}
\resultdef{rig/w16/edmcgs}{lpips}{0.106}{}{1}
\resultdef{rig/w16/edmcgs}{mask_lpips}{0.110}{}{1}
\resultdef{rig/w16/edmcgs}{mask_psnr}{28.61}{}{1}
\resultdef{rig/w16/edmcgs}{mask_ssim}{0.836}{}{1}
\resultdef{rig/w16/edmcgs}{mid_lpips}{0.106}{}{1}
\resultdef{rig/w16/edmcgs}{mid_mask_lpips}{0.111}{}{1}
\resultdef{rig/w16/edmcgs}{mid_mask_psnr}{28.40}{}{1}
\resultdef{rig/w16/edmcgs}{mid_mask_ssim}{0.832}{}{1}
\resultdef{rig/w16/edmcgs}{mid_psnr}{35.00}{}{1}
\resultdef{rig/w16/edmcgs}{mid_ssim}{0.936}{}{1}
\resultdef{rig/w16/edmcgs}{n_dynamic}{15162}{}{1}
\resultdef{rig/w16/edmcgs}{n_static}{0}{}{1}
\resultdef{rig/w16/edmcgs}{psnr}{35.08}{}{1}
\resultdef{rig/w16/edmcgs}{ssim}{0.936}{}{1}
\resultdef{rig/w16/edmcgs}{train_minutes}{38}{}{1}
\resultdef{rig/w16/event4dgs}{cam_p1_psnr}{35.92}{}{1}
\resultdef{rig/w16/event4dgs}{cam_p2_psnr}{36.81}{}{1}
\resultdef{rig/w16/event4dgs}{cam_p3_psnr}{36.83}{}{1}
\resultdef{rig/w16/event4dgs}{cam_p4_psnr}{34.12}{}{1}
\resultdef{rig/w16/event4dgs}{iter_ms_p50}{223}{}{1}
\resultdef{rig/w16/event4dgs}{iter_ms_p95}{261}{}{1}
\resultdef{rig/w16/event4dgs}{lpips}{0.076}{}{1}
\resultdef{rig/w16/event4dgs}{mask_lpips}{0.080}{}{1}
\resultdef{rig/w16/event4dgs}{mask_psnr}{29.73}{}{1}
\resultdef{rig/w16/event4dgs}{mask_ssim}{0.857}{}{1}
\resultdef{rig/w16/event4dgs}{mid_lpips}{0.076}{}{1}
\resultdef{rig/w16/event4dgs}{mid_mask_lpips}{0.081}{}{1}
\resultdef{rig/w16/event4dgs}{mid_mask_psnr}{29.55}{}{1}
\resultdef{rig/w16/event4dgs}{mid_mask_ssim}{0.854}{}{1}
\resultdef{rig/w16/event4dgs}{mid_psnr}{35.88}{}{1}
\resultdef{rig/w16/event4dgs}{mid_ssim}{0.945}{}{1}
\resultdef{rig/w16/event4dgs}{n_dynamic}{0}{}{1}
\resultdef{rig/w16/event4dgs}{n_static}{278019}{}{1}
\resultdef{rig/w16/event4dgs}{psnr}{35.92}{}{1}
\resultdef{rig/w16/event4dgs}{ssim}{0.945}{}{1}
\resultdef{rig/w16/event4dgs}{train_minutes}{92}{}{1}
\resultdef{rig/w16/ours}{cam_p1_psnr}{37.13}{}{1}
\resultdef{rig/w16/ours}{cam_p2_psnr}{37.72}{}{1}
\resultdef{rig/w16/ours}{cam_p3_psnr}{37.58}{}{1}
\resultdef{rig/w16/ours}{cam_p4_psnr}{35.57}{}{1}
\resultdef{rig/w16/ours}{iter_ms_p50}{62}{}{1}
\resultdef{rig/w16/ours}{iter_ms_p95}{838}{}{1}
\resultdef{rig/w16/ours}{lpips}{0.075}{}{1}
\resultdef{rig/w16/ours}{mask_lpips}{0.062}{}{1}
\resultdef{rig/w16/ours}{mask_psnr}{31.38}{}{1}
\resultdef{rig/w16/ours}{mask_ssim}{0.891}{}{1}
\resultdef{rig/w16/ours}{mid_lpips}{0.075}{}{1}
\resultdef{rig/w16/ours}{mid_mask_lpips}{0.063}{}{1}
\resultdef{rig/w16/ours}{mid_mask_psnr}{31.13}{}{1}
\resultdef{rig/w16/ours}{mid_mask_ssim}{0.889}{}{1}
\resultdef{rig/w16/ours}{mid_psnr}{36.91}{}{1}
\resultdef{rig/w16/ours}{mid_ssim}{0.950}{}{1}
\resultdef{rig/w16/ours}{n_dynamic}{12851}{}{1}
\resultdef{rig/w16/ours}{n_static}{86047}{}{1}
\resultdef{rig/w16/ours}{psnr}{37.00}{}{1}
\resultdef{rig/w16/ours}{ssim}{0.951}{}{1}
\resultdef{rig/w16/ours}{train_minutes}{124}{}{1}
\resultdef{rig/w16/ours_S1}{cam_p1_psnr}{37.48}{}{1}
\resultdef{rig/w16/ours_S1}{cam_p2_psnr}{38.06}{}{1}
\resultdef{rig/w16/ours_S1}{cam_p3_psnr}{38.20}{}{1}
\resultdef{rig/w16/ours_S1}{cam_p4_psnr}{36.45}{}{1}
\resultdef{rig/w16/ours_S1}{iter_ms_p50}{34}{}{1}
\resultdef{rig/w16/ours_S1}{iter_ms_p95}{501}{}{1}
\resultdef{rig/w16/ours_S1}{lpips}{0.060}{}{1}
\resultdef{rig/w16/ours_S1}{mask_lpips}{0.047}{}{1}
\resultdef{rig/w16/ours_S1}{mask_psnr}{32.27}{}{1}
\resultdef{rig/w16/ours_S1}{mask_ssim}{0.901}{}{1}
\resultdef{rig/w16/ours_S1}{mid_lpips}{0.060}{}{1}
\resultdef{rig/w16/ours_S1}{mid_mask_lpips}{0.047}{}{1}
\resultdef{rig/w16/ours_S1}{mid_mask_psnr}{32.00}{}{1}
\resultdef{rig/w16/ours_S1}{mid_mask_ssim}{0.900}{}{1}
\resultdef{rig/w16/ours_S1}{mid_psnr}{37.48}{}{1}
\resultdef{rig/w16/ours_S1}{mid_ssim}{0.954}{}{1}
\resultdef{rig/w16/ours_S1}{n_dynamic}{37613}{}{1}
\resultdef{rig/w16/ours_S1}{n_static}{138051}{}{1}
\resultdef{rig/w16/ours_S1}{psnr}{37.55}{}{1}
\resultdef{rig/w16/ours_S1}{ssim}{0.954}{}{1}
\resultdef{rig/w16/ours_S1}{train_minutes}{99}{}{1}
\resultdef{rig/w16/rgbonly}{cam_p1_psnr}{33.02}{}{1}
\resultdef{rig/w16/rgbonly}{cam_p2_psnr}{33.35}{}{1}
\resultdef{rig/w16/rgbonly}{cam_p3_psnr}{33.29}{}{1}
\resultdef{rig/w16/rgbonly}{cam_p4_psnr}{31.56}{}{1}
\resultdef{rig/w16/rgbonly}{iter_ms_p50}{9}{}{1}
\resultdef{rig/w16/rgbonly}{iter_ms_p95}{14}{}{1}
\resultdef{rig/w16/rgbonly}{lpips}{0.076}{}{1}
\resultdef{rig/w16/rgbonly}{mask_lpips}{0.091}{}{1}
\resultdef{rig/w16/rgbonly}{mask_psnr}{25.81}{}{1}
\resultdef{rig/w16/rgbonly}{mask_ssim}{0.746}{}{1}
\resultdef{rig/w16/rgbonly}{mid_lpips}{0.076}{}{1}
\resultdef{rig/w16/rgbonly}{mid_mask_lpips}{0.090}{}{1}
\resultdef{rig/w16/rgbonly}{mid_mask_psnr}{26.34}{}{1}
\resultdef{rig/w16/rgbonly}{mid_mask_ssim}{0.758}{}{1}
\resultdef{rig/w16/rgbonly}{mid_psnr}{33.25}{}{1}
\resultdef{rig/w16/rgbonly}{mid_ssim}{0.925}{}{1}
\resultdef{rig/w16/rgbonly}{n_dynamic}{49191}{}{1}
\resultdef{rig/w16/rgbonly}{n_static}{139213}{}{1}
\resultdef{rig/w16/rgbonly}{psnr}{32.81}{}{1}
\resultdef{rig/w16/rgbonly}{ssim}{0.922}{}{1}
\resultdef{rig/w16/rgbonly}{train_minutes}{5}{}{1}
\resultdef{rig/w16/vfi_cbml}{cam_p1_psnr}{35.48}{}{1}
\resultdef{rig/w16/vfi_cbml}{cam_p2_psnr}{35.12}{}{1}
\resultdef{rig/w16/vfi_cbml}{cam_p3_psnr}{35.08}{}{1}
\resultdef{rig/w16/vfi_cbml}{cam_p4_psnr}{33.46}{}{1}
\resultdef{rig/w16/vfi_cbml}{lpips}{0.073}{}{1}
\resultdef{rig/w16/vfi_cbml}{mask_lpips}{0.074}{}{1}
\resultdef{rig/w16/vfi_cbml}{mask_psnr}{28.50}{}{1}
\resultdef{rig/w16/vfi_cbml}{mask_ssim}{0.832}{}{1}
\resultdef{rig/w16/vfi_cbml}{mid_lpips}{0.074}{}{1}
\resultdef{rig/w16/vfi_cbml}{mid_mask_lpips}{0.076}{}{1}
\resultdef{rig/w16/vfi_cbml}{mid_mask_psnr}{28.30}{}{1}
\resultdef{rig/w16/vfi_cbml}{mid_mask_ssim}{0.829}{}{1}
\resultdef{rig/w16/vfi_cbml}{mid_psnr}{34.73}{}{1}
\resultdef{rig/w16/vfi_cbml}{mid_ssim}{0.937}{}{1}
\resultdef{rig/w16/vfi_cbml}{psnr}{34.78}{}{1}
\resultdef{rig/w16/vfi_cbml}{ssim}{0.938}{}{1}
\resultdef{rig/w16/vfi_hold}{cam_p1_psnr}{34.51}{}{1}
\resultdef{rig/w16/vfi_hold}{cam_p2_psnr}{34.95}{}{1}
\resultdef{rig/w16/vfi_hold}{cam_p3_psnr}{35.16}{}{1}
\resultdef{rig/w16/vfi_hold}{cam_p4_psnr}{33.49}{}{1}
\resultdef{rig/w16/vfi_hold}{lpips}{0.025}{}{1}
\resultdef{rig/w16/vfi_hold}{mask_lpips}{0.038}{}{1}
\resultdef{rig/w16/vfi_hold}{mask_psnr}{29.04}{}{1}
\resultdef{rig/w16/vfi_hold}{mask_ssim}{0.827}{}{1}
\resultdef{rig/w16/vfi_hold}{mid_lpips}{0.026}{}{1}
\resultdef{rig/w16/vfi_hold}{mid_mask_lpips}{0.039}{}{1}
\resultdef{rig/w16/vfi_hold}{mid_mask_psnr}{28.63}{}{1}
\resultdef{rig/w16/vfi_hold}{mid_mask_ssim}{0.821}{}{1}
\resultdef{rig/w16/vfi_hold}{mid_psnr}{34.38}{}{1}
\resultdef{rig/w16/vfi_hold}{mid_ssim}{0.921}{}{1}
\resultdef{rig/w16/vfi_hold}{psnr}{34.53}{}{1}
\resultdef{rig/w16/vfi_hold}{ssim}{0.921}{}{1}
\resultdef{rig/w16/vfi_tl}{cam_p1_psnr}{36.09}{}{1}
\resultdef{rig/w16/vfi_tl}{cam_p2_psnr}{36.43}{}{1}
\resultdef{rig/w16/vfi_tl}{cam_p3_psnr}{36.61}{}{1}
\resultdef{rig/w16/vfi_tl}{cam_p4_psnr}{35.71}{}{1}
\resultdef{rig/w16/vfi_tl}{lpips}{0.028}{}{1}
\resultdef{rig/w16/vfi_tl}{mask_lpips}{0.040}{}{1}
\resultdef{rig/w16/vfi_tl}{mask_psnr}{31.16}{}{1}
\resultdef{rig/w16/vfi_tl}{mask_ssim}{0.870}{}{1}
\resultdef{rig/w16/vfi_tl}{mid_lpips}{0.028}{}{1}
\resultdef{rig/w16/vfi_tl}{mid_mask_lpips}{0.040}{}{1}
\resultdef{rig/w16/vfi_tl}{mid_mask_psnr}{31.02}{}{1}
\resultdef{rig/w16/vfi_tl}{mid_mask_ssim}{0.871}{}{1}
\resultdef{rig/w16/vfi_tl}{mid_psnr}{36.21}{}{1}
\resultdef{rig/w16/vfi_tl}{mid_ssim}{0.934}{}{1}
\resultdef{rig/w16/vfi_tl}{psnr}{36.21}{}{1}
\resultdef{rig/w16/vfi_tl}{ssim}{0.934}{}{1}
\resultdef{rig/w61/4dgs}{cam_p1_psnr}{32.38}{}{1}
\resultdef{rig/w61/4dgs}{cam_p2_psnr}{31.79}{}{1}
\resultdef{rig/w61/4dgs}{cam_p3_psnr}{32.27}{}{1}
\resultdef{rig/w61/4dgs}{cam_p4_psnr}{31.91}{}{1}
\resultdef{rig/w61/4dgs}{lpips}{0.118}{}{1}
\resultdef{rig/w61/4dgs}{mask_lpips}{0.129}{}{1}
\resultdef{rig/w61/4dgs}{mask_psnr}{29.86}{}{1}
\resultdef{rig/w61/4dgs}{mask_ssim}{0.850}{}{1}
\resultdef{rig/w61/4dgs}{mid_lpips}{0.119}{}{1}
\resultdef{rig/w61/4dgs}{mid_mask_lpips}{0.131}{}{1}
\resultdef{rig/w61/4dgs}{mid_mask_psnr}{29.49}{}{1}
\resultdef{rig/w61/4dgs}{mid_mask_ssim}{0.844}{}{1}
\resultdef{rig/w61/4dgs}{mid_psnr}{31.33}{}{1}
\resultdef{rig/w61/4dgs}{mid_ssim}{0.895}{}{1}
\resultdef{rig/w61/4dgs}{psnr}{32.09}{}{1}
\resultdef{rig/w61/4dgs}{ssim}{0.902}{}{1}
\resultdef{rig/w61/4dgs}{train_minutes}{11}{}{1}
\resultdef{rig/w61/abl_RawSF}{cam_p1_psnr}{36.62}{}{1}
\resultdef{rig/w61/abl_RawSF}{cam_p2_psnr}{37.16}{}{1}
\resultdef{rig/w61/abl_RawSF}{cam_p3_psnr}{38.66}{}{1}
\resultdef{rig/w61/abl_RawSF}{cam_p4_psnr}{36.76}{}{1}
\resultdef{rig/w61/abl_RawSF}{iter_ms_p50}{31}{}{1}
\resultdef{rig/w61/abl_RawSF}{iter_ms_p95}{198}{}{1}
\resultdef{rig/w61/abl_RawSF}{lpips}{0.071}{}{1}
\resultdef{rig/w61/abl_RawSF}{mask_lpips}{0.072}{}{1}
\resultdef{rig/w61/abl_RawSF}{mask_psnr}{33.88}{}{1}
\resultdef{rig/w61/abl_RawSF}{mask_ssim}{0.910}{}{1}
\resultdef{rig/w61/abl_RawSF}{mid_lpips}{0.071}{}{1}
\resultdef{rig/w61/abl_RawSF}{mid_mask_lpips}{0.073}{}{1}
\resultdef{rig/w61/abl_RawSF}{mid_mask_psnr}{33.88}{}{1}
\resultdef{rig/w61/abl_RawSF}{mid_mask_ssim}{0.909}{}{1}
\resultdef{rig/w61/abl_RawSF}{mid_psnr}{37.31}{}{1}
\resultdef{rig/w61/abl_RawSF}{mid_ssim}{0.942}{}{1}
\resultdef{rig/w61/abl_RawSF}{n_dynamic}{15180}{}{1}
\resultdef{rig/w61/abl_RawSF}{n_static}{27828}{}{1}
\resultdef{rig/w61/abl_RawSF}{psnr}{37.30}{}{1}
\resultdef{rig/w61/abl_RawSF}{ssim}{0.942}{}{1}
\resultdef{rig/w61/abl_RawSF}{train_minutes}{41}{}{1}
\resultdef{rig/w61/abl_RawSL}{cam_p1_psnr}{36.65}{}{1}
\resultdef{rig/w61/abl_RawSL}{cam_p2_psnr}{37.13}{}{1}
\resultdef{rig/w61/abl_RawSL}{cam_p3_psnr}{38.53}{}{1}
\resultdef{rig/w61/abl_RawSL}{cam_p4_psnr}{36.77}{}{1}
\resultdef{rig/w61/abl_RawSL}{iter_ms_p50}{28}{}{1}
\resultdef{rig/w61/abl_RawSL}{iter_ms_p95}{507}{}{1}
\resultdef{rig/w61/abl_RawSL}{lpips}{0.069}{}{1}
\resultdef{rig/w61/abl_RawSL}{mask_lpips}{0.069}{}{1}
\resultdef{rig/w61/abl_RawSL}{mask_psnr}{33.87}{}{1}
\resultdef{rig/w61/abl_RawSL}{mask_ssim}{0.910}{}{1}
\resultdef{rig/w61/abl_RawSL}{mid_lpips}{0.069}{}{1}
\resultdef{rig/w61/abl_RawSL}{mid_mask_lpips}{0.070}{}{1}
\resultdef{rig/w61/abl_RawSL}{mid_mask_psnr}{33.87}{}{1}
\resultdef{rig/w61/abl_RawSL}{mid_mask_ssim}{0.909}{}{1}
\resultdef{rig/w61/abl_RawSL}{mid_psnr}{37.25}{}{1}
\resultdef{rig/w61/abl_RawSL}{mid_ssim}{0.941}{}{1}
\resultdef{rig/w61/abl_RawSL}{n_dynamic}{15221}{}{1}
\resultdef{rig/w61/abl_RawSL}{n_static}{28092}{}{1}
\resultdef{rig/w61/abl_RawSL}{psnr}{37.27}{}{1}
\resultdef{rig/w61/abl_RawSL}{ssim}{0.942}{}{1}
\resultdef{rig/w61/abl_RawSL}{train_minutes}{100}{}{1}
\resultdef{rig/w61/abl_SF}{cam_p1_psnr}{36.82}{}{1}
\resultdef{rig/w61/abl_SF}{cam_p2_psnr}{37.62}{}{1}
\resultdef{rig/w61/abl_SF}{cam_p3_psnr}{39.28}{}{1}
\resultdef{rig/w61/abl_SF}{cam_p4_psnr}{37.93}{}{1}
\resultdef{rig/w61/abl_SF}{iter_ms_p50}{31}{}{1}
\resultdef{rig/w61/abl_SF}{iter_ms_p95}{201}{}{1}
\resultdef{rig/w61/abl_SF}{lpips}{0.068}{}{1}
\resultdef{rig/w61/abl_SF}{mask_lpips}{0.068}{}{1}
\resultdef{rig/w61/abl_SF}{mask_psnr}{34.88}{}{1}
\resultdef{rig/w61/abl_SF}{mask_ssim}{0.920}{}{1}
\resultdef{rig/w61/abl_SF}{mid_lpips}{0.069}{}{1}
\resultdef{rig/w61/abl_SF}{mid_mask_lpips}{0.068}{}{1}
\resultdef{rig/w61/abl_SF}{mid_mask_psnr}{34.93}{}{1}
\resultdef{rig/w61/abl_SF}{mid_mask_ssim}{0.920}{}{1}
\resultdef{rig/w61/abl_SF}{mid_psnr}{37.95}{}{1}
\resultdef{rig/w61/abl_SF}{mid_ssim}{0.945}{}{1}
\resultdef{rig/w61/abl_SF}{n_dynamic}{14783}{}{1}
\resultdef{rig/w61/abl_SF}{n_static}{28747}{}{1}
\resultdef{rig/w61/abl_SF}{psnr}{37.91}{}{1}
\resultdef{rig/w61/abl_SF}{ssim}{0.945}{}{1}
\resultdef{rig/w61/abl_SF}{train_minutes}{40}{}{1}
\resultdef{rig/w61/abl_ctl}{cam_p1_psnr}{36.98}{}{1}
\resultdef{rig/w61/abl_ctl}{cam_p2_psnr}{37.60}{}{1}
\resultdef{rig/w61/abl_ctl}{cam_p3_psnr}{39.26}{}{1}
\resultdef{rig/w61/abl_ctl}{cam_p4_psnr}{37.86}{}{1}
\resultdef{rig/w61/abl_ctl}{iter_ms_p50}{31}{}{1}
\resultdef{rig/w61/abl_ctl}{iter_ms_p95}{647}{}{1}
\resultdef{rig/w61/abl_ctl}{lpips}{0.066}{}{1}
\resultdef{rig/w61/abl_ctl}{mask_lpips}{0.066}{}{1}
\resultdef{rig/w61/abl_ctl}{mask_psnr}{34.85}{}{1}
\resultdef{rig/w61/abl_ctl}{mask_ssim}{0.920}{}{1}
\resultdef{rig/w61/abl_ctl}{mid_lpips}{0.067}{}{1}
\resultdef{rig/w61/abl_ctl}{mid_mask_lpips}{0.066}{}{1}
\resultdef{rig/w61/abl_ctl}{mid_mask_psnr}{34.90}{}{1}
\resultdef{rig/w61/abl_ctl}{mid_mask_ssim}{0.919}{}{1}
\resultdef{rig/w61/abl_ctl}{mid_psnr}{37.96}{}{1}
\resultdef{rig/w61/abl_ctl}{mid_ssim}{0.945}{}{1}
\resultdef{rig/w61/abl_ctl}{n_dynamic}{14830}{}{1}
\resultdef{rig/w61/abl_ctl}{n_static}{28326}{}{1}
\resultdef{rig/w61/abl_ctl}{psnr}{37.93}{}{1}
\resultdef{rig/w61/abl_ctl}{ssim}{0.945}{}{1}
\resultdef{rig/w61/abl_ctl}{train_minutes}{126}{}{1}
\resultdef{rig/w61/def3dgs}{cam_p1_psnr}{36.32}{}{1}
\resultdef{rig/w61/def3dgs}{cam_p2_psnr}{36.52}{}{1}
\resultdef{rig/w61/def3dgs}{cam_p3_psnr}{37.96}{}{1}
\resultdef{rig/w61/def3dgs}{cam_p4_psnr}{35.75}{}{1}
\resultdef{rig/w61/def3dgs}{lpips}{0.071}{}{1}
\resultdef{rig/w61/def3dgs}{mask_lpips}{0.074}{}{1}
\resultdef{rig/w61/def3dgs}{mask_psnr}{33.17}{}{1}
\resultdef{rig/w61/def3dgs}{mask_ssim}{0.902}{}{1}
\resultdef{rig/w61/def3dgs}{mid_lpips}{0.072}{}{1}
\resultdef{rig/w61/def3dgs}{mid_mask_lpips}{0.075}{}{1}
\resultdef{rig/w61/def3dgs}{mid_mask_psnr}{33.11}{}{1}
\resultdef{rig/w61/def3dgs}{mid_mask_ssim}{0.899}{}{1}
\resultdef{rig/w61/def3dgs}{mid_psnr}{36.52}{}{1}
\resultdef{rig/w61/def3dgs}{mid_ssim}{0.937}{}{1}
\resultdef{rig/w61/def3dgs}{psnr}{36.64}{}{1}
\resultdef{rig/w61/def3dgs}{ssim}{0.938}{}{1}
\resultdef{rig/w61/def3dgs}{train_minutes}{9}{}{1}
\resultdef{rig/w61/ed3dgs_collapsed}{cam_p1_psnr}{26.16}{}{1}
\resultdef{rig/w61/ed3dgs_collapsed}{cam_p2_psnr}{26.20}{}{1}
\resultdef{rig/w61/ed3dgs_collapsed}{cam_p3_psnr}{27.50}{}{1}
\resultdef{rig/w61/ed3dgs_collapsed}{cam_p4_psnr}{28.55}{}{1}
\resultdef{rig/w61/ed3dgs_collapsed}{iter_ms_p50}{55}{}{1}
\resultdef{rig/w61/ed3dgs_collapsed}{iter_ms_p95}{78}{}{1}
\resultdef{rig/w61/ed3dgs_collapsed}{lpips}{0.131}{}{1}
\resultdef{rig/w61/ed3dgs_collapsed}{mask_lpips}{0.158}{}{1}
\resultdef{rig/w61/ed3dgs_collapsed}{mask_psnr}{26.38}{}{1}
\resultdef{rig/w61/ed3dgs_collapsed}{mask_ssim}{0.788}{}{1}
\resultdef{rig/w61/ed3dgs_collapsed}{mid_lpips}{0.131}{}{1}
\resultdef{rig/w61/ed3dgs_collapsed}{mid_mask_lpips}{0.157}{}{1}
\resultdef{rig/w61/ed3dgs_collapsed}{mid_mask_psnr}{26.48}{}{1}
\resultdef{rig/w61/ed3dgs_collapsed}{mid_mask_ssim}{0.788}{}{1}
\resultdef{rig/w61/ed3dgs_collapsed}{mid_psnr}{27.13}{}{1}
\resultdef{rig/w61/ed3dgs_collapsed}{mid_ssim}{0.833}{}{1}
\resultdef{rig/w61/ed3dgs_collapsed}{n_dynamic}{6584}{}{1}
\resultdef{rig/w61/ed3dgs_collapsed}{n_static}{88213}{}{1}
\resultdef{rig/w61/ed3dgs_collapsed}{psnr}{27.10}{}{1}
\resultdef{rig/w61/ed3dgs_collapsed}{ssim}{0.833}{}{1}
\resultdef{rig/w61/ed3dgs_collapsed}{train_minutes}{32}{}{1}
\resultdef{rig/w61/ed3dgs_guard}{cam_p1_psnr}{34.03}{}{1}
\resultdef{rig/w61/ed3dgs_guard}{cam_p2_psnr}{34.49}{}{1}
\resultdef{rig/w61/ed3dgs_guard}{cam_p3_psnr}{35.12}{}{1}
\resultdef{rig/w61/ed3dgs_guard}{cam_p4_psnr}{33.48}{}{1}
\resultdef{rig/w61/ed3dgs_guard}{iter_ms_p50}{76}{}{1}
\resultdef{rig/w61/ed3dgs_guard}{iter_ms_p95}{129}{}{1}
\resultdef{rig/w61/ed3dgs_guard}{lpips}{0.099}{}{1}
\resultdef{rig/w61/ed3dgs_guard}{mask_lpips}{0.120}{}{1}
\resultdef{rig/w61/ed3dgs_guard}{mask_psnr}{31.28}{}{1}
\resultdef{rig/w61/ed3dgs_guard}{mask_ssim}{0.867}{}{1}
\resultdef{rig/w61/ed3dgs_guard}{mid_lpips}{0.100}{}{1}
\resultdef{rig/w61/ed3dgs_guard}{mid_mask_lpips}{0.121}{}{1}
\resultdef{rig/w61/ed3dgs_guard}{mid_mask_psnr}{31.20}{}{1}
\resultdef{rig/w61/ed3dgs_guard}{mid_mask_ssim}{0.865}{}{1}
\resultdef{rig/w61/ed3dgs_guard}{mid_psnr}{34.18}{}{1}
\resultdef{rig/w61/ed3dgs_guard}{mid_ssim}{0.919}{}{1}
\resultdef{rig/w61/ed3dgs_guard}{n_dynamic}{8241}{}{1}
\resultdef{rig/w61/ed3dgs_guard}{n_static}{87125}{}{1}
\resultdef{rig/w61/ed3dgs_guard}{psnr}{34.28}{}{1}
\resultdef{rig/w61/ed3dgs_guard}{ssim}{0.920}{}{1}
\resultdef{rig/w61/ed3dgs_guard}{train_minutes}{52}{}{1}
\resultdef{rig/w61/ed3dgs_main}{cam_p1_psnr}{34.03}{}{1}
\resultdef{rig/w61/ed3dgs_main}{cam_p2_psnr}{34.49}{}{1}
\resultdef{rig/w61/ed3dgs_main}{cam_p3_psnr}{35.12}{}{1}
\resultdef{rig/w61/ed3dgs_main}{cam_p4_psnr}{33.48}{}{1}
\resultdef{rig/w61/ed3dgs_main}{iter_ms_p50}{76}{}{1}
\resultdef{rig/w61/ed3dgs_main}{iter_ms_p95}{129}{}{1}
\resultdef{rig/w61/ed3dgs_main}{lpips}{0.099}{}{1}
\resultdef{rig/w61/ed3dgs_main}{mask_lpips}{0.120}{}{1}
\resultdef{rig/w61/ed3dgs_main}{mask_psnr}{31.28}{}{1}
\resultdef{rig/w61/ed3dgs_main}{mask_ssim}{0.867}{}{1}
\resultdef{rig/w61/ed3dgs_main}{mid_lpips}{0.100}{}{1}
\resultdef{rig/w61/ed3dgs_main}{mid_mask_lpips}{0.121}{}{1}
\resultdef{rig/w61/ed3dgs_main}{mid_mask_psnr}{31.20}{}{1}
\resultdef{rig/w61/ed3dgs_main}{mid_mask_ssim}{0.865}{}{1}
\resultdef{rig/w61/ed3dgs_main}{mid_psnr}{34.18}{}{1}
\resultdef{rig/w61/ed3dgs_main}{mid_ssim}{0.919}{}{1}
\resultdef{rig/w61/ed3dgs_main}{n_dynamic}{8241}{}{1}
\resultdef{rig/w61/ed3dgs_main}{n_static}{87125}{}{1}
\resultdef{rig/w61/ed3dgs_main}{psnr}{34.28}{}{1}
\resultdef{rig/w61/ed3dgs_main}{ssim}{0.920}{}{1}
\resultdef{rig/w61/ed3dgs_main}{train_minutes}{52}{}{1}
\resultdef{rig/w61/edmcgs}{cam_p1_psnr}{34.77}{}{1}
\resultdef{rig/w61/edmcgs}{cam_p2_psnr}{35.36}{}{1}
\resultdef{rig/w61/edmcgs}{cam_p3_psnr}{36.57}{}{1}
\resultdef{rig/w61/edmcgs}{cam_p4_psnr}{33.30}{}{1}
\resultdef{rig/w61/edmcgs}{iter_ms_p50}{28}{}{1}
\resultdef{rig/w61/edmcgs}{iter_ms_p95}{82}{}{1}
\resultdef{rig/w61/edmcgs}{lpips}{0.148}{}{1}
\resultdef{rig/w61/edmcgs}{mask_lpips}{0.162}{}{1}
\resultdef{rig/w61/edmcgs}{mask_psnr}{31.93}{}{1}
\resultdef{rig/w61/edmcgs}{mask_ssim}{0.888}{}{1}
\resultdef{rig/w61/edmcgs}{mid_lpips}{0.149}{}{1}
\resultdef{rig/w61/edmcgs}{mid_mask_lpips}{0.164}{}{1}
\resultdef{rig/w61/edmcgs}{mid_mask_psnr}{31.82}{}{1}
\resultdef{rig/w61/edmcgs}{mid_mask_ssim}{0.886}{}{1}
\resultdef{rig/w61/edmcgs}{mid_psnr}{34.92}{}{1}
\resultdef{rig/w61/edmcgs}{mid_ssim}{0.925}{}{1}
\resultdef{rig/w61/edmcgs}{n_dynamic}{2640}{}{1}
\resultdef{rig/w61/edmcgs}{n_static}{0}{}{1}
\resultdef{rig/w61/edmcgs}{psnr}{35.00}{}{1}
\resultdef{rig/w61/edmcgs}{ssim}{0.926}{}{1}
\resultdef{rig/w61/edmcgs}{train_minutes}{28}{}{1}
\resultdef{rig/w61/event4dgs}{cam_p1_psnr}{35.03}{}{1}
\resultdef{rig/w61/event4dgs}{cam_p2_psnr}{35.52}{}{1}
\resultdef{rig/w61/event4dgs}{cam_p3_psnr}{36.38}{}{1}
\resultdef{rig/w61/event4dgs}{cam_p4_psnr}{34.70}{}{1}
\resultdef{rig/w61/event4dgs}{iter_ms_p50}{116}{}{1}
\resultdef{rig/w61/event4dgs}{iter_ms_p95}{139}{}{1}
\resultdef{rig/w61/event4dgs}{lpips}{0.086}{}{1}
\resultdef{rig/w61/event4dgs}{mask_lpips}{0.102}{}{1}
\resultdef{rig/w61/event4dgs}{mask_psnr}{32.11}{}{1}
\resultdef{rig/w61/event4dgs}{mask_ssim}{0.875}{}{1}
\resultdef{rig/w61/event4dgs}{mid_lpips}{0.088}{}{1}
\resultdef{rig/w61/event4dgs}{mid_mask_lpips}{0.103}{}{1}
\resultdef{rig/w61/event4dgs}{mid_mask_psnr}{31.99}{}{1}
\resultdef{rig/w61/event4dgs}{mid_mask_ssim}{0.873}{}{1}
\resultdef{rig/w61/event4dgs}{mid_psnr}{35.29}{}{1}
\resultdef{rig/w61/event4dgs}{mid_ssim}{0.925}{}{1}
\resultdef{rig/w61/event4dgs}{n_dynamic}{0}{}{1}
\resultdef{rig/w61/event4dgs}{n_static}{71881}{}{1}
\resultdef{rig/w61/event4dgs}{psnr}{35.41}{}{1}
\resultdef{rig/w61/event4dgs}{ssim}{0.926}{}{1}
\resultdef{rig/w61/event4dgs}{train_minutes}{50}{}{1}
\resultdef{rig/w61/ours}{cam_p1_psnr}{35.92}{}{1}
\resultdef{rig/w61/ours}{cam_p2_psnr}{37.07}{}{1}
\resultdef{rig/w61/ours}{cam_p3_psnr}{37.84}{}{1}
\resultdef{rig/w61/ours}{cam_p4_psnr}{36.06}{}{1}
\resultdef{rig/w61/ours}{iter_ms_p50}{15}{}{1}
\resultdef{rig/w61/ours}{iter_ms_p95}{486}{}{1}
\resultdef{rig/w61/ours}{lpips}{0.092}{}{1}
\resultdef{rig/w61/ours}{mask_lpips}{0.102}{}{1}
\resultdef{rig/w61/ours}{mask_psnr}{33.69}{}{1}
\resultdef{rig/w61/ours}{mask_ssim}{0.906}{}{1}
\resultdef{rig/w61/ours}{mid_lpips}{0.093}{}{1}
\resultdef{rig/w61/ours}{mid_mask_lpips}{0.102}{}{1}
\resultdef{rig/w61/ours}{mid_mask_psnr}{33.69}{}{1}
\resultdef{rig/w61/ours}{mid_mask_ssim}{0.905}{}{1}
\resultdef{rig/w61/ours}{mid_psnr}{36.73}{}{1}
\resultdef{rig/w61/ours}{mid_ssim}{0.938}{}{1}
\resultdef{rig/w61/ours}{n_dynamic}{6469}{}{1}
\resultdef{rig/w61/ours}{n_static}{19715}{}{1}
\resultdef{rig/w61/ours}{psnr}{36.72}{}{1}
\resultdef{rig/w61/ours}{ssim}{0.938}{}{1}
\resultdef{rig/w61/ours}{train_minutes}{89}{}{1}
\resultdef{rig/w61/ours_S1}{cam_p1_psnr}{36.96}{}{1}
\resultdef{rig/w61/ours_S1}{cam_p2_psnr}{37.63}{}{1}
\resultdef{rig/w61/ours_S1}{cam_p3_psnr}{39.24}{}{1}
\resultdef{rig/w61/ours_S1}{cam_p4_psnr}{37.83}{}{1}
\resultdef{rig/w61/ours_S1}{iter_ms_p50}{28}{}{1}
\resultdef{rig/w61/ours_S1}{iter_ms_p95}{517}{}{1}
\resultdef{rig/w61/ours_S1}{lpips}{0.066}{}{1}
\resultdef{rig/w61/ours_S1}{mask_lpips}{0.066}{}{1}
\resultdef{rig/w61/ours_S1}{mask_psnr}{34.84}{}{1}
\resultdef{rig/w61/ours_S1}{mask_ssim}{0.920}{}{1}
\resultdef{rig/w61/ours_S1}{mid_lpips}{0.067}{}{1}
\resultdef{rig/w61/ours_S1}{mid_mask_lpips}{0.066}{}{1}
\resultdef{rig/w61/ours_S1}{mid_mask_psnr}{34.86}{}{1}
\resultdef{rig/w61/ours_S1}{mid_mask_ssim}{0.919}{}{1}
\resultdef{rig/w61/ours_S1}{mid_psnr}{37.94}{}{1}
\resultdef{rig/w61/ours_S1}{mid_ssim}{0.944}{}{1}
\resultdef{rig/w61/ours_S1}{n_dynamic}{15120}{}{1}
\resultdef{rig/w61/ours_S1}{n_static}{26921}{}{1}
\resultdef{rig/w61/ours_S1}{psnr}{37.91}{}{1}
\resultdef{rig/w61/ours_S1}{ssim}{0.945}{}{1}
\resultdef{rig/w61/ours_S1}{train_minutes}{103}{}{1}
\resultdef{rig/w61/rgbonly}{cam_p1_psnr}{33.33}{}{1}
\resultdef{rig/w61/rgbonly}{cam_p2_psnr}{32.85}{}{1}
\resultdef{rig/w61/rgbonly}{cam_p3_psnr}{34.05}{}{1}
\resultdef{rig/w61/rgbonly}{cam_p4_psnr}{32.03}{}{1}
\resultdef{rig/w61/rgbonly}{iter_ms_p50}{35}{}{1}
\resultdef{rig/w61/rgbonly}{iter_ms_p95}{90}{}{1}
\resultdef{rig/w61/rgbonly}{lpips}{0.086}{}{1}
\resultdef{rig/w61/rgbonly}{mask_lpips}{0.096}{}{1}
\resultdef{rig/w61/rgbonly}{mask_psnr}{29.72}{}{1}
\resultdef{rig/w61/rgbonly}{mask_ssim}{0.850}{}{1}
\resultdef{rig/w61/rgbonly}{mid_lpips}{0.091}{}{1}
\resultdef{rig/w61/rgbonly}{mid_mask_lpips}{0.104}{}{1}
\resultdef{rig/w61/rgbonly}{mid_mask_psnr}{28.95}{}{1}
\resultdef{rig/w61/rgbonly}{mid_mask_ssim}{0.836}{}{1}
\resultdef{rig/w61/rgbonly}{mid_psnr}{32.46}{}{1}
\resultdef{rig/w61/rgbonly}{mid_ssim}{0.910}{}{1}
\resultdef{rig/w61/rgbonly}{n_dynamic}{19926}{}{1}
\resultdef{rig/w61/rgbonly}{n_static}{22500}{}{1}
\resultdef{rig/w61/rgbonly}{psnr}{33.07}{}{1}
\resultdef{rig/w61/rgbonly}{ssim}{0.915}{}{1}
\resultdef{rig/w61/rgbonly}{train_minutes}{21}{}{1}
\resultdef{rig/w61/vfi_cbml}{cam_p1_psnr}{34.09}{}{1}
\resultdef{rig/w61/vfi_cbml}{cam_p2_psnr}{32.94}{}{1}
\resultdef{rig/w61/vfi_cbml}{cam_p3_psnr}{34.78}{}{1}
\resultdef{rig/w61/vfi_cbml}{cam_p4_psnr}{32.22}{}{1}
\resultdef{rig/w61/vfi_cbml}{lpips}{0.080}{}{1}
\resultdef{rig/w61/vfi_cbml}{mask_lpips}{0.092}{}{1}
\resultdef{rig/w61/vfi_cbml}{mask_psnr}{30.48}{}{1}
\resultdef{rig/w61/vfi_cbml}{mask_ssim}{0.856}{}{1}
\resultdef{rig/w61/vfi_cbml}{mid_lpips}{0.082}{}{1}
\resultdef{rig/w61/vfi_cbml}{mid_mask_lpips}{0.094}{}{1}
\resultdef{rig/w61/vfi_cbml}{mid_mask_psnr}{30.41}{}{1}
\resultdef{rig/w61/vfi_cbml}{mid_mask_ssim}{0.855}{}{1}
\resultdef{rig/w61/vfi_cbml}{mid_psnr}{33.54}{}{1}
\resultdef{rig/w61/vfi_cbml}{mid_ssim}{0.895}{}{1}
\resultdef{rig/w61/vfi_cbml}{psnr}{33.51}{}{1}
\resultdef{rig/w61/vfi_cbml}{ssim}{0.895}{}{1}
\resultdef{rig/w61/vfi_hold}{cam_p1_psnr}{33.72}{}{1}
\resultdef{rig/w61/vfi_hold}{cam_p2_psnr}{33.91}{}{1}
\resultdef{rig/w61/vfi_hold}{cam_p3_psnr}{35.25}{}{1}
\resultdef{rig/w61/vfi_hold}{cam_p4_psnr}{33.80}{}{1}
\resultdef{rig/w61/vfi_hold}{lpips}{0.031}{}{1}
\resultdef{rig/w61/vfi_hold}{mask_lpips}{0.041}{}{1}
\resultdef{rig/w61/vfi_hold}{mask_psnr}{31.27}{}{1}
\resultdef{rig/w61/vfi_hold}{mask_ssim}{0.862}{}{1}
\resultdef{rig/w61/vfi_hold}{mid_lpips}{0.031}{}{1}
\resultdef{rig/w61/vfi_hold}{mid_mask_lpips}{0.041}{}{1}
\resultdef{rig/w61/vfi_hold}{mid_mask_psnr}{31.24}{}{1}
\resultdef{rig/w61/vfi_hold}{mid_mask_ssim}{0.861}{}{1}
\resultdef{rig/w61/vfi_hold}{mid_psnr}{34.16}{}{1}
\resultdef{rig/w61/vfi_hold}{mid_ssim}{0.903}{}{1}
\resultdef{rig/w61/vfi_hold}{psnr}{34.17}{}{1}
\resultdef{rig/w61/vfi_hold}{ssim}{0.902}{}{1}
\resultdef{rig/w61/vfi_tl}{cam_p1_psnr}{35.16}{}{1}
\resultdef{rig/w61/vfi_tl}{cam_p2_psnr}{35.11}{}{1}
\resultdef{rig/w61/vfi_tl}{cam_p3_psnr}{36.73}{}{1}
\resultdef{rig/w61/vfi_tl}{cam_p4_psnr}{35.54}{}{1}
\resultdef{rig/w61/vfi_tl}{lpips}{0.035}{}{1}
\resultdef{rig/w61/vfi_tl}{mask_lpips}{0.047}{}{1}
\resultdef{rig/w61/vfi_tl}{mask_psnr}{32.52}{}{1}
\resultdef{rig/w61/vfi_tl}{mask_ssim}{0.875}{}{1}
\resultdef{rig/w61/vfi_tl}{mid_lpips}{0.036}{}{1}
\resultdef{rig/w61/vfi_tl}{mid_mask_lpips}{0.048}{}{1}
\resultdef{rig/w61/vfi_tl}{mid_mask_psnr}{32.45}{}{1}
\resultdef{rig/w61/vfi_tl}{mid_mask_ssim}{0.873}{}{1}
\resultdef{rig/w61/vfi_tl}{mid_psnr}{35.65}{}{1}
\resultdef{rig/w61/vfi_tl}{mid_ssim}{0.913}{}{1}
\resultdef{rig/w61/vfi_tl}{psnr}{35.63}{}{1}
\resultdef{rig/w61/vfi_tl}{ssim}{0.913}{}{1}
\resultdef{route/bird_C-color}{lpips}{\ensuremath{+}0.005}{0.003}{2}
\resultdef{route/bird_C-color}{mask_psnr}{\ensuremath{-}0.47}{0.32}{2}
\resultdef{route/bird_C-color}{mid_mask_psnr}{\ensuremath{-}0.46}{0.13}{2}
\resultdef{route/bird_C-color}{mid_psnr}{\ensuremath{-}0.51}{0.13}{2}
\resultdef{route/bird_C-color}{psnr}{\ensuremath{-}0.57}{0.21}{2}
\resultdef{route/bird_C-motion}{lpips}{\ensuremath{+}0.007}{0.001}{2}
\resultdef{route/bird_C-motion}{mask_psnr}{\ensuremath{-}1.50}{0.19}{2}
\resultdef{route/bird_C-motion}{mid_mask_psnr}{\ensuremath{-}1.38}{0.05}{2}
\resultdef{route/bird_C-motion}{mid_psnr}{\ensuremath{-}0.66}{0.05}{2}
\resultdef{route/bird_C-motion}{psnr}{\ensuremath{-}0.74}{0.10}{2}
\resultdef{route/bird_C-sensorOpen}{lpips}{\ensuremath{-}0.005}{0.002}{2}
\resultdef{route/bird_C-sensorOpen}{mask_psnr}{\ensuremath{-}0.04}{0.02}{2}
\resultdef{route/bird_C-sensorOpen}{mid_mask_psnr}{\ensuremath{-}0.04}{0.24}{2}
\resultdef{route/bird_C-sensorOpen}{mid_psnr}{\ensuremath{+}0.36}{0.13}{2}
\resultdef{route/bird_C-sensorOpen}{psnr}{\ensuremath{+}0.38}{0.01}{2}
\resultdef{route/bird_C-tl}{lpips}{\ensuremath{+}0.001}{0.003}{2}
\resultdef{route/bird_C-tl}{mask_psnr}{\ensuremath{-}0.26}{0.08}{2}
\resultdef{route/bird_C-tl}{mid_mask_psnr}{\ensuremath{-}0.36}{0.00}{2}
\resultdef{route/bird_C-tl}{mid_psnr}{\ensuremath{-}0.15}{0.03}{2}
\resultdef{route/bird_C-tl}{psnr}{\ensuremath{-}0.08}{0.10}{2}
\resultdef{route/bird_D-color}{lpips}{\ensuremath{-}0.002}{0.002}{2}
\resultdef{route/bird_D-color}{mask_psnr}{\ensuremath{-}0.23}{0.00}{2}
\resultdef{route/bird_D-color}{mid_mask_psnr}{\ensuremath{-}0.57}{0.02}{2}
\resultdef{route/bird_D-color}{mid_psnr}{\ensuremath{-}0.11}{0.01}{2}
\resultdef{route/bird_D-color}{psnr}{\ensuremath{-}0.04}{0.02}{2}
\resultdef{route/bird_D-motion}{lpips}{\ensuremath{+}0.001}{0.004}{2}
\resultdef{route/bird_D-motion}{mask_psnr}{\ensuremath{-}1.06}{0.24}{2}
\resultdef{route/bird_D-motion}{mid_mask_psnr}{\ensuremath{-}1.30}{0.11}{2}
\resultdef{route/bird_D-motion}{mid_psnr}{\ensuremath{-}0.01}{0.14}{2}
\resultdef{route/bird_D-motion}{psnr}{0.00}{0.23}{2}
\resultdef{route/bird_D-sensorOpen}{lpips}{\ensuremath{-}0.003}{0.005}{2}
\resultdef{route/bird_D-sensorOpen}{mask_psnr}{\ensuremath{+}0.16}{0.31}{2}
\resultdef{route/bird_D-sensorOpen}{mid_mask_psnr}{\ensuremath{+}0.54}{0.02}{2}
\resultdef{route/bird_D-sensorOpen}{mid_psnr}{\ensuremath{+}1.15}{0.14}{2}
\resultdef{route/bird_D-sensorOpen}{psnr}{\ensuremath{+}0.85}{0.29}{2}
\resultdef{route/bird_D-tl}{lpips}{\ensuremath{-}0.003}{0.002}{2}
\resultdef{route/bird_D-tl}{mask_psnr}{\ensuremath{-}0.20}{0.05}{2}
\resultdef{route/bird_D-tl}{mid_mask_psnr}{\ensuremath{-}0.35}{0.08}{2}
\resultdef{route/bird_D-tl}{mid_psnr}{\ensuremath{+}0.07}{0.10}{2}
\resultdef{route/bird_D-tl}{psnr}{\ensuremath{+}0.14}{0.11}{2}
\resultdef{route/excavator_C-color}{lpips}{\ensuremath{+}0.003}{0.001}{2}
\resultdef{route/excavator_C-color}{mask_psnr}{0.00}{0.25}{2}
\resultdef{route/excavator_C-color}{mid_mask_psnr}{\ensuremath{+}0.01}{0.31}{2}
\resultdef{route/excavator_C-color}{mid_psnr}{\ensuremath{-}0.09}{0.23}{2}
\resultdef{route/excavator_C-color}{psnr}{\ensuremath{-}0.13}{0.19}{2}
\resultdef{route/excavator_C-motion}{lpips}{\ensuremath{-}0.005}{0.001}{2}
\resultdef{route/excavator_C-motion}{mask_psnr}{\ensuremath{-}0.82}{0.03}{2}
\resultdef{route/excavator_C-motion}{mid_mask_psnr}{\ensuremath{-}0.76}{0.07}{2}
\resultdef{route/excavator_C-motion}{mid_psnr}{\ensuremath{-}0.59}{0.13}{2}
\resultdef{route/excavator_C-motion}{psnr}{\ensuremath{-}0.65}{0.04}{2}
\resultdef{route/excavator_C-sensorOpen}{lpips}{\ensuremath{-}0.015}{0.001}{2}
\resultdef{route/excavator_C-sensorOpen}{mask_psnr}{\ensuremath{+}0.36}{0.02}{2}
\resultdef{route/excavator_C-sensorOpen}{mid_mask_psnr}{\ensuremath{+}0.31}{0.21}{2}
\resultdef{route/excavator_C-sensorOpen}{mid_psnr}{\ensuremath{+}0.38}{0.12}{2}
\resultdef{route/excavator_C-sensorOpen}{psnr}{\ensuremath{+}0.47}{0.07}{2}
\resultdef{route/excavator_C-tl}{lpips}{\ensuremath{+}0.001}{0.002}{2}
\resultdef{route/excavator_C-tl}{mask_psnr}{\ensuremath{-}0.13}{0.25}{2}
\resultdef{route/excavator_C-tl}{mid_mask_psnr}{\ensuremath{-}0.20}{0.31}{2}
\resultdef{route/excavator_C-tl}{mid_psnr}{\ensuremath{-}0.19}{0.29}{2}
\resultdef{route/excavator_C-tl}{psnr}{\ensuremath{-}0.11}{0.25}{2}
\resultdef{route/excavator_D-color}{lpips}{\ensuremath{+}0.001}{0.003}{2}
\resultdef{route/excavator_D-color}{mask_psnr}{\ensuremath{-}0.16}{0.21}{2}
\resultdef{route/excavator_D-color}{mid_mask_psnr}{\ensuremath{-}0.22}{0.28}{2}
\resultdef{route/excavator_D-color}{mid_psnr}{\ensuremath{-}0.18}{0.37}{2}
\resultdef{route/excavator_D-color}{psnr}{\ensuremath{-}0.14}{0.37}{2}
\resultdef{route/excavator_D-motion}{lpips}{\ensuremath{-}0.005}{0.002}{2}
\resultdef{route/excavator_D-motion}{mask_psnr}{\ensuremath{-}0.75}{0.06}{2}
\resultdef{route/excavator_D-motion}{mid_mask_psnr}{\ensuremath{-}0.79}{0.10}{2}
\resultdef{route/excavator_D-motion}{mid_psnr}{\ensuremath{-}0.46}{0.23}{2}
\resultdef{route/excavator_D-motion}{psnr}{\ensuremath{-}0.46}{0.16}{2}
\resultdef{route/excavator_D-sensorOpen}{lpips}{\ensuremath{-}0.018}{0.002}{2}
\resultdef{route/excavator_D-sensorOpen}{mask_psnr}{\ensuremath{+}0.57}{0.16}{2}
\resultdef{route/excavator_D-sensorOpen}{mid_mask_psnr}{\ensuremath{+}0.38}{0.02}{2}
\resultdef{route/excavator_D-sensorOpen}{mid_psnr}{\ensuremath{+}0.65}{0.02}{2}
\resultdef{route/excavator_D-sensorOpen}{psnr}{\ensuremath{+}0.88}{0.20}{2}
\resultdef{route/excavator_D-tl}{lpips}{\ensuremath{-}0.003}{0.003}{2}
\resultdef{route/excavator_D-tl}{mask_psnr}{\ensuremath{+}0.02}{0.03}{2}
\resultdef{route/excavator_D-tl}{mid_mask_psnr}{\ensuremath{-}0.32}{0.06}{2}
\resultdef{route/excavator_D-tl}{mid_psnr}{\ensuremath{-}0.59}{0.22}{2}
\resultdef{route/excavator_D-tl}{psnr}{\ensuremath{-}0.08}{0.20}{2}
\resultdef{route/jeep_posefix_C-color}{lpips}{\ensuremath{+}0.002}{0.002}{2}
\resultdef{route/jeep_posefix_C-color}{mask_psnr}{\ensuremath{-}0.26}{0.09}{2}
\resultdef{route/jeep_posefix_C-color}{mid_mask_psnr}{\ensuremath{-}0.24}{0.10}{2}
\resultdef{route/jeep_posefix_C-color}{mid_psnr}{\ensuremath{-}0.22}{0.13}{2}
\resultdef{route/jeep_posefix_C-color}{psnr}{\ensuremath{-}0.32}{0.08}{2}
\resultdef{route/jeep_posefix_C-motion}{lpips}{\ensuremath{+}0.002}{0.001}{2}
\resultdef{route/jeep_posefix_C-motion}{mask_psnr}{\ensuremath{-}0.82}{0.16}{2}
\resultdef{route/jeep_posefix_C-motion}{mid_mask_psnr}{\ensuremath{-}1.00}{0.25}{2}
\resultdef{route/jeep_posefix_C-motion}{mid_psnr}{\ensuremath{+}0.04}{0.32}{2}
\resultdef{route/jeep_posefix_C-motion}{psnr}{\ensuremath{-}0.01}{0.20}{2}
\resultdef{route/jeep_posefix_C-sensorOpen}{lpips}{\ensuremath{-}0.009}{0.002}{2}
\resultdef{route/jeep_posefix_C-sensorOpen}{mask_psnr}{\ensuremath{+}0.44}{0.09}{2}
\resultdef{route/jeep_posefix_C-sensorOpen}{mid_mask_psnr}{\ensuremath{+}0.53}{0.06}{2}
\resultdef{route/jeep_posefix_C-sensorOpen}{mid_psnr}{\ensuremath{+}0.41}{0.01}{2}
\resultdef{route/jeep_posefix_C-sensorOpen}{psnr}{\ensuremath{+}0.38}{0.02}{2}
\resultdef{route/jeep_posefix_C-tl}{lpips}{0.000}{0.002}{2}
\resultdef{route/jeep_posefix_C-tl}{mask_psnr}{\ensuremath{-}0.12}{0.15}{2}
\resultdef{route/jeep_posefix_C-tl}{mid_mask_psnr}{\ensuremath{-}0.22}{0.18}{2}
\resultdef{route/jeep_posefix_C-tl}{mid_psnr}{\ensuremath{+}0.09}{0.04}{2}
\resultdef{route/jeep_posefix_C-tl}{psnr}{\ensuremath{+}0.10}{0.03}{2}
\resultdef{route/sunflower_C-color}{lpips}{\ensuremath{+}0.004}{0.000}{2}
\resultdef{route/sunflower_C-color}{mask_psnr}{\ensuremath{-}0.24}{0.04}{2}
\resultdef{route/sunflower_C-color}{mid_mask_psnr}{\ensuremath{-}0.25}{0.05}{2}
\resultdef{route/sunflower_C-color}{mid_psnr}{\ensuremath{-}0.44}{0.11}{2}
\resultdef{route/sunflower_C-color}{psnr}{\ensuremath{-}0.51}{0.14}{2}
\resultdef{route/sunflower_C-motion}{lpips}{\ensuremath{+}0.004}{0.000}{2}
\resultdef{route/sunflower_C-motion}{mask_psnr}{\ensuremath{-}1.75}{0.22}{2}
\resultdef{route/sunflower_C-motion}{mid_mask_psnr}{\ensuremath{-}1.59}{0.36}{2}
\resultdef{route/sunflower_C-motion}{mid_psnr}{\ensuremath{-}0.79}{0.21}{2}
\resultdef{route/sunflower_C-motion}{psnr}{\ensuremath{-}0.84}{0.13}{2}
\resultdef{route/sunflower_C-sensorOpen}{lpips}{\ensuremath{-}0.008}{0.001}{2}
\resultdef{route/sunflower_C-sensorOpen}{mask_psnr}{\ensuremath{+}0.26}{0.04}{2}
\resultdef{route/sunflower_C-sensorOpen}{mid_mask_psnr}{\ensuremath{+}0.26}{0.05}{2}
\resultdef{route/sunflower_C-sensorOpen}{mid_psnr}{\ensuremath{+}0.40}{0.07}{2}
\resultdef{route/sunflower_C-sensorOpen}{psnr}{\ensuremath{+}0.35}{0.08}{2}
\resultdef{route/sunflower_C-tl}{lpips}{\ensuremath{+}0.002}{0.000}{2}
\resultdef{route/sunflower_C-tl}{mask_psnr}{\ensuremath{-}0.26}{0.17}{2}
\resultdef{route/sunflower_C-tl}{mid_mask_psnr}{\ensuremath{-}0.29}{0.25}{2}
\resultdef{route/sunflower_C-tl}{mid_psnr}{\ensuremath{-}0.14}{0.11}{2}
\resultdef{route/sunflower_C-tl}{psnr}{\ensuremath{-}0.12}{0.05}{2}
\resultdef{sensor3/bird_C_sensor3_V1}{iter_ms_p50}{199}{}{1}
\resultdef{sensor3/bird_C_sensor3_V1}{iter_ms_p95}{242}{}{1}
\resultdef{sensor3/bird_C_sensor3_V1}{lpips}{0.057}{}{1}
\resultdef{sensor3/bird_C_sensor3_V1}{mask_lpips}{0.132}{}{1}
\resultdef{sensor3/bird_C_sensor3_V1}{mask_psnr}{24.91}{}{1}
\resultdef{sensor3/bird_C_sensor3_V1}{mask_ssim}{0.728}{}{1}
\resultdef{sensor3/bird_C_sensor3_V1}{mid_lpips}{0.069}{}{1}
\resultdef{sensor3/bird_C_sensor3_V1}{mid_mask_lpips}{0.163}{}{1}
\resultdef{sensor3/bird_C_sensor3_V1}{mid_mask_psnr}{23.54}{}{1}
\resultdef{sensor3/bird_C_sensor3_V1}{mid_mask_ssim}{0.706}{}{1}
\resultdef{sensor3/bird_C_sensor3_V1}{mid_psnr}{30.94}{}{1}
\resultdef{sensor3/bird_C_sensor3_V1}{mid_ssim}{0.891}{}{1}
\resultdef{sensor3/bird_C_sensor3_V1}{n_dynamic}{66476}{}{1}
\resultdef{sensor3/bird_C_sensor3_V1}{n_static}{71368}{}{1}
\resultdef{sensor3/bird_C_sensor3_V1}{psnr}{32.11}{}{1}
\resultdef{sensor3/bird_C_sensor3_V1}{sensor_c_neg}{0.149}{}{1}
\resultdef{sensor3/bird_C_sensor3_V1}{sensor_c_pos}{0.149}{}{1}
\resultdef{sensor3/bird_C_sensor3_V1}{sensor_warp_max_dev}{0.551}{}{1}
\resultdef{sensor3/bird_C_sensor3_V1}{ssim}{0.896}{}{1}
\resultdef{sensor3/bird_C_sensor3_V1}{train_minutes}{84}{}{1}
\resultdef{sensor3/bird_D_sensor3_V1}{iter_ms_p50}{194}{}{1}
\resultdef{sensor3/bird_D_sensor3_V1}{iter_ms_p95}{237}{}{1}
\resultdef{sensor3/bird_D_sensor3_V1}{lpips}{0.098}{}{1}
\resultdef{sensor3/bird_D_sensor3_V1}{mask_lpips}{0.209}{}{1}
\resultdef{sensor3/bird_D_sensor3_V1}{mask_psnr}{22.38}{}{1}
\resultdef{sensor3/bird_D_sensor3_V1}{mask_ssim}{0.677}{}{1}
\resultdef{sensor3/bird_D_sensor3_V1}{mid_lpips}{0.123}{}{1}
\resultdef{sensor3/bird_D_sensor3_V1}{mid_mask_lpips}{0.250}{}{1}
\resultdef{sensor3/bird_D_sensor3_V1}{mid_mask_psnr}{21.82}{}{1}
\resultdef{sensor3/bird_D_sensor3_V1}{mid_mask_ssim}{0.675}{}{1}
\resultdef{sensor3/bird_D_sensor3_V1}{mid_psnr}{27.87}{}{1}
\resultdef{sensor3/bird_D_sensor3_V1}{mid_ssim}{0.863}{}{1}
\resultdef{sensor3/bird_D_sensor3_V1}{n_dynamic}{81089}{}{1}
\resultdef{sensor3/bird_D_sensor3_V1}{n_static}{102125}{}{1}
\resultdef{sensor3/bird_D_sensor3_V1}{psnr}{28.96}{}{1}
\resultdef{sensor3/bird_D_sensor3_V1}{sensor_c_neg}{0.150}{}{1}
\resultdef{sensor3/bird_D_sensor3_V1}{sensor_c_pos}{0.148}{}{1}
\resultdef{sensor3/bird_D_sensor3_V1}{sensor_warp_max_dev}{0.581}{}{1}
\resultdef{sensor3/bird_D_sensor3_V1}{ssim}{0.872}{}{1}
\resultdef{sensor3/bird_D_sensor3_V1}{train_minutes}{83}{}{1}
\resultdef{sensor3/bird_D_sensor3_V2}{iter_ms_p50}{160}{}{1}
\resultdef{sensor3/bird_D_sensor3_V2}{iter_ms_p95}{203}{}{1}
\resultdef{sensor3/bird_D_sensor3_V2}{lpips}{0.081}{}{1}
\resultdef{sensor3/bird_D_sensor3_V2}{mask_lpips}{0.183}{}{1}
\resultdef{sensor3/bird_D_sensor3_V2}{mask_psnr}{23.69}{}{1}
\resultdef{sensor3/bird_D_sensor3_V2}{mask_ssim}{0.708}{}{1}
\resultdef{sensor3/bird_D_sensor3_V2}{mid_lpips}{0.097}{}{1}
\resultdef{sensor3/bird_D_sensor3_V2}{mid_mask_lpips}{0.213}{}{1}
\resultdef{sensor3/bird_D_sensor3_V2}{mid_mask_psnr}{23.33}{}{1}
\resultdef{sensor3/bird_D_sensor3_V2}{mid_mask_ssim}{0.714}{}{1}
\resultdef{sensor3/bird_D_sensor3_V2}{mid_psnr}{29.24}{}{1}
\resultdef{sensor3/bird_D_sensor3_V2}{mid_ssim}{0.875}{}{1}
\resultdef{sensor3/bird_D_sensor3_V2}{n_dynamic}{72383}{}{1}
\resultdef{sensor3/bird_D_sensor3_V2}{n_static}{130565}{}{1}
\resultdef{sensor3/bird_D_sensor3_V2}{psnr}{30.12}{}{1}
\resultdef{sensor3/bird_D_sensor3_V2}{sensor_c_neg}{0.142}{}{1}
\resultdef{sensor3/bird_D_sensor3_V2}{sensor_c_pos}{0.142}{}{1}
\resultdef{sensor3/bird_D_sensor3_V2}{sensor_warp_max_dev}{0.062}{}{1}
\resultdef{sensor3/bird_D_sensor3_V2}{ssim}{0.880}{}{1}
\resultdef{sensor3/bird_D_sensor3_V2}{train_minutes}{63}{}{1}
\resultdef{sensor3/bird_D_sensor3_V3}{iter_ms_p50}{192}{}{1}
\resultdef{sensor3/bird_D_sensor3_V3}{iter_ms_p95}{236}{}{1}
\resultdef{sensor3/bird_D_sensor3_V3}{lpips}{0.086}{}{1}
\resultdef{sensor3/bird_D_sensor3_V3}{mask_lpips}{0.188}{}{1}
\resultdef{sensor3/bird_D_sensor3_V3}{mask_psnr}{23.33}{}{1}
\resultdef{sensor3/bird_D_sensor3_V3}{mask_ssim}{0.684}{}{1}
\resultdef{sensor3/bird_D_sensor3_V3}{mid_lpips}{0.104}{}{1}
\resultdef{sensor3/bird_D_sensor3_V3}{mid_mask_lpips}{0.219}{}{1}
\resultdef{sensor3/bird_D_sensor3_V3}{mid_mask_psnr}{23.22}{}{1}
\resultdef{sensor3/bird_D_sensor3_V3}{mid_mask_ssim}{0.690}{}{1}
\resultdef{sensor3/bird_D_sensor3_V3}{mid_psnr}{29.53}{}{1}
\resultdef{sensor3/bird_D_sensor3_V3}{mid_ssim}{0.871}{}{1}
\resultdef{sensor3/bird_D_sensor3_V3}{n_dynamic}{83820}{}{1}
\resultdef{sensor3/bird_D_sensor3_V3}{n_static}{110219}{}{1}
\resultdef{sensor3/bird_D_sensor3_V3}{psnr}{30.17}{}{1}
\resultdef{sensor3/bird_D_sensor3_V3}{sensor_c_neg}{0.098}{}{1}
\resultdef{sensor3/bird_D_sensor3_V3}{sensor_c_pos}{0.096}{}{1}
\resultdef{sensor3/bird_D_sensor3_V3}{sensor_warp_max_dev}{0.297}{}{1}
\resultdef{sensor3/bird_D_sensor3_V3}{ssim}{0.876}{}{1}
\resultdef{sensor3/bird_D_sensor3_V3}{train_minutes}{82}{}{1}
\resultdef{slerp/bird_C}{iter_ms_p50}{220}{3}{2}
\resultdef{slerp/bird_C}{iter_ms_p95}{265}{4}{2}
\resultdef{slerp/bird_C}{lpips}{0.058}{0.000}{2}
\resultdef{slerp/bird_C}{mask_lpips}{0.123}{0.002}{2}
\resultdef{slerp/bird_C}{mask_psnr}{25.93}{0.03}{2}
\resultdef{slerp/bird_C}{mask_ssim}{0.740}{0.001}{2}
\resultdef{slerp/bird_C}{mid_lpips}{0.067}{0.001}{2}
\resultdef{slerp/bird_C}{mid_mask_lpips}{0.150}{0.002}{2}
\resultdef{slerp/bird_C}{mid_mask_psnr}{24.45}{0.03}{2}
\resultdef{slerp/bird_C}{mid_mask_ssim}{0.714}{0.002}{2}
\resultdef{slerp/bird_C}{mid_psnr}{31.62}{0.03}{2}
\resultdef{slerp/bird_C}{mid_ssim}{0.893}{0.000}{2}
\resultdef{slerp/bird_C}{n_dynamic}{40304}{3884}{2}
\resultdef{slerp/bird_C}{n_static}{76610}{17211}{2}
\resultdef{slerp/bird_C}{psnr}{32.73}{0.03}{2}
\resultdef{slerp/bird_C}{sensor_c_neg}{0.104}{0.000}{2}
\resultdef{slerp/bird_C}{sensor_c_pos}{0.102}{0.000}{2}
\resultdef{slerp/bird_C}{sensor_warp_max_dev}{0.253}{0.001}{2}
\resultdef{slerp/bird_C}{ssim}{0.898}{0.000}{2}
\resultdef{slerp/bird_C}{train_minutes}{97}{2}{2}
\resultdef{slerp/bird_D}{iter_ms_p50}{188}{33}{2}
\resultdef{slerp/bird_D}{iter_ms_p95}{236}{52}{2}
\resultdef{slerp/bird_D}{lpips}{0.095}{0.001}{2}
\resultdef{slerp/bird_D}{mask_lpips}{0.198}{0.001}{2}
\resultdef{slerp/bird_D}{mask_psnr}{23.27}{0.12}{2}
\resultdef{slerp/bird_D}{mask_ssim}{0.676}{0.001}{2}
\resultdef{slerp/bird_D}{mid_lpips}{0.115}{0.001}{2}
\resultdef{slerp/bird_D}{mid_mask_lpips}{0.228}{0.005}{2}
\resultdef{slerp/bird_D}{mid_mask_psnr}{23.25}{0.13}{2}
\resultdef{slerp/bird_D}{mid_mask_ssim}{0.684}{0.003}{2}
\resultdef{slerp/bird_D}{mid_psnr}{29.16}{0.03}{2}
\resultdef{slerp/bird_D}{mid_ssim}{0.865}{0.001}{2}
\resultdef{slerp/bird_D}{n_dynamic}{54902}{3282}{2}
\resultdef{slerp/bird_D}{n_static}{106156}{1422}{2}
\resultdef{slerp/bird_D}{psnr}{29.81}{0.05}{2}
\resultdef{slerp/bird_D}{sensor_c_neg}{0.097}{0.000}{2}
\resultdef{slerp/bird_D}{sensor_c_pos}{0.096}{0.000}{2}
\resultdef{slerp/bird_D}{sensor_warp_max_dev}{0.296}{0.004}{2}
\resultdef{slerp/bird_D}{ssim}{0.872}{0.000}{2}
\resultdef{slerp/bird_D}{train_minutes}{84}{16}{2}
\resultdef{slerp/jeep_posefix_C}{iter_ms_p50}{227}{1}{2}
\resultdef{slerp/jeep_posefix_C}{iter_ms_p95}{270}{0}{2}
\resultdef{slerp/jeep_posefix_C}{lpips}{0.047}{0.001}{2}
\resultdef{slerp/jeep_posefix_C}{mask_lpips}{0.096}{0.004}{2}
\resultdef{slerp/jeep_posefix_C}{mask_psnr}{26.17}{0.07}{2}
\resultdef{slerp/jeep_posefix_C}{mask_ssim}{0.753}{0.002}{2}
\resultdef{slerp/jeep_posefix_C}{mid_lpips}{0.051}{0.000}{2}
\resultdef{slerp/jeep_posefix_C}{mid_mask_lpips}{0.102}{0.003}{2}
\resultdef{slerp/jeep_posefix_C}{mid_mask_psnr}{25.61}{0.04}{2}
\resultdef{slerp/jeep_posefix_C}{mid_mask_ssim}{0.734}{0.000}{2}
\resultdef{slerp/jeep_posefix_C}{mid_psnr}{30.50}{0.06}{2}
\resultdef{slerp/jeep_posefix_C}{mid_ssim}{0.880}{0.000}{2}
\resultdef{slerp/jeep_posefix_C}{n_dynamic}{25864}{3218}{2}
\resultdef{slerp/jeep_posefix_C}{n_static}{78339}{10168}{2}
\resultdef{slerp/jeep_posefix_C}{psnr}{31.11}{0.02}{2}
\resultdef{slerp/jeep_posefix_C}{sensor_c_neg}{0.108}{0.001}{2}
\resultdef{slerp/jeep_posefix_C}{sensor_c_pos}{0.107}{0.001}{2}
\resultdef{slerp/jeep_posefix_C}{sensor_warp_max_dev}{0.261}{0.003}{2}
\resultdef{slerp/jeep_posefix_C}{ssim}{0.886}{0.000}{2}
\resultdef{slerp/jeep_posefix_C}{train_minutes}{100}{0}{2}
\resultdef{slerp/jeep_posefix_D}{iter_ms_p50}{227}{1}{2}
\resultdef{slerp/jeep_posefix_D}{iter_ms_p95}{270}{1}{2}
\resultdef{slerp/jeep_posefix_D}{lpips}{0.078}{0.001}{2}
\resultdef{slerp/jeep_posefix_D}{mask_lpips}{0.163}{0.005}{2}
\resultdef{slerp/jeep_posefix_D}{mask_psnr}{22.88}{0.02}{2}
\resultdef{slerp/jeep_posefix_D}{mask_ssim}{0.635}{0.001}{2}
\resultdef{slerp/jeep_posefix_D}{mid_lpips}{0.092}{0.002}{2}
\resultdef{slerp/jeep_posefix_D}{mid_mask_lpips}{0.198}{0.006}{2}
\resultdef{slerp/jeep_posefix_D}{mid_mask_psnr}{21.69}{0.05}{2}
\resultdef{slerp/jeep_posefix_D}{mid_mask_ssim}{0.595}{0.001}{2}
\resultdef{slerp/jeep_posefix_D}{mid_psnr}{26.91}{0.05}{2}
\resultdef{slerp/jeep_posefix_D}{mid_ssim}{0.835}{0.001}{2}
\resultdef{slerp/jeep_posefix_D}{n_dynamic}{26198}{7183}{2}
\resultdef{slerp/jeep_posefix_D}{n_static}{106757}{5401}{2}
\resultdef{slerp/jeep_posefix_D}{psnr}{28.07}{0.05}{2}
\resultdef{slerp/jeep_posefix_D}{sensor_c_neg}{0.100}{0.000}{2}
\resultdef{slerp/jeep_posefix_D}{sensor_c_pos}{0.099}{0.000}{2}
\resultdef{slerp/jeep_posefix_D}{sensor_warp_max_dev}{0.294}{0.002}{2}
\resultdef{slerp/jeep_posefix_D}{ssim}{0.850}{0.001}{2}
\resultdef{slerp/jeep_posefix_D}{train_minutes}{100}{1}{2}
\resultdef{slpips/bird_C_sensorOpen-lpips}{iter_ms_p50}{266}{}{1}
\resultdef{slpips/bird_C_sensorOpen-lpips}{iter_ms_p95}{311}{}{1}
\resultdef{slpips/bird_C_sensorOpen-lpips}{lpips}{0.044}{}{1}
\resultdef{slpips/bird_C_sensorOpen-lpips}{mask_lpips}{0.109}{}{1}
\resultdef{slpips/bird_C_sensorOpen-lpips}{mask_psnr}{25.90}{}{1}
\resultdef{slpips/bird_C_sensorOpen-lpips}{mask_ssim}{0.732}{}{1}
\resultdef{slpips/bird_C_sensorOpen-lpips}{mid_lpips}{0.054}{}{1}
\resultdef{slpips/bird_C_sensorOpen-lpips}{mid_mask_lpips}{0.134}{}{1}
\resultdef{slpips/bird_C_sensorOpen-lpips}{mid_mask_psnr}{24.53}{}{1}
\resultdef{slpips/bird_C_sensorOpen-lpips}{mid_mask_ssim}{0.708}{}{1}
\resultdef{slpips/bird_C_sensorOpen-lpips}{mid_psnr}{31.61}{}{1}
\resultdef{slpips/bird_C_sensorOpen-lpips}{mid_ssim}{0.890}{}{1}
\resultdef{slpips/bird_C_sensorOpen-lpips}{n_dynamic}{64541}{}{1}
\resultdef{slpips/bird_C_sensorOpen-lpips}{n_static}{84273}{}{1}
\resultdef{slpips/bird_C_sensorOpen-lpips}{psnr}{32.69}{}{1}
\resultdef{slpips/bird_C_sensorOpen-lpips}{sensor_c_neg}{0.104}{}{1}
\resultdef{slpips/bird_C_sensorOpen-lpips}{sensor_c_pos}{0.102}{}{1}
\resultdef{slpips/bird_C_sensorOpen-lpips}{sensor_warp_max_dev}{0.251}{}{1}
\resultdef{slpips/bird_C_sensorOpen-lpips}{ssim}{0.895}{}{1}
\resultdef{slpips/bird_C_sensorOpen-lpips}{train_minutes}{118}{}{1}
\resultdef{slpips/bird_D_sensorOpen-lpips}{iter_ms_p50}{277}{}{1}
\resultdef{slpips/bird_D_sensorOpen-lpips}{iter_ms_p95}{330}{}{1}
\resultdef{slpips/bird_D_sensorOpen-lpips}{lpips}{0.087}{}{1}
\resultdef{slpips/bird_D_sensorOpen-lpips}{mask_lpips}{0.187}{}{1}
\resultdef{slpips/bird_D_sensorOpen-lpips}{mask_psnr}{23.18}{}{1}
\resultdef{slpips/bird_D_sensorOpen-lpips}{mask_ssim}{0.668}{}{1}
\resultdef{slpips/bird_D_sensorOpen-lpips}{mid_lpips}{0.105}{}{1}
\resultdef{slpips/bird_D_sensorOpen-lpips}{mid_mask_lpips}{0.218}{}{1}
\resultdef{slpips/bird_D_sensorOpen-lpips}{mid_mask_psnr}{22.95}{}{1}
\resultdef{slpips/bird_D_sensorOpen-lpips}{mid_mask_ssim}{0.673}{}{1}
\resultdef{slpips/bird_D_sensorOpen-lpips}{mid_psnr}{29.04}{}{1}
\resultdef{slpips/bird_D_sensorOpen-lpips}{mid_ssim}{0.860}{}{1}
\resultdef{slpips/bird_D_sensorOpen-lpips}{n_dynamic}{106806}{}{1}
\resultdef{slpips/bird_D_sensorOpen-lpips}{n_static}{149661}{}{1}
\resultdef{slpips/bird_D_sensorOpen-lpips}{psnr}{29.73}{}{1}
\resultdef{slpips/bird_D_sensorOpen-lpips}{sensor_c_neg}{0.097}{}{1}
\resultdef{slpips/bird_D_sensorOpen-lpips}{sensor_c_pos}{0.096}{}{1}
\resultdef{slpips/bird_D_sensorOpen-lpips}{sensor_warp_max_dev}{0.299}{}{1}
\resultdef{slpips/bird_D_sensorOpen-lpips}{ssim}{0.867}{}{1}
\resultdef{slpips/bird_D_sensorOpen-lpips}{train_minutes}{123}{}{1}
\resultdef{slpips/excavator_C_sensorOpen-lpips}{iter_ms_p50}{340}{}{1}
\resultdef{slpips/excavator_C_sensorOpen-lpips}{iter_ms_p95}{392}{}{1}
\resultdef{slpips/excavator_C_sensorOpen-lpips}{lpips}{0.061}{}{1}
\resultdef{slpips/excavator_C_sensorOpen-lpips}{mask_lpips}{0.092}{}{1}
\resultdef{slpips/excavator_C_sensorOpen-lpips}{mask_psnr}{26.79}{}{1}
\resultdef{slpips/excavator_C_sensorOpen-lpips}{mask_ssim}{0.804}{}{1}
\resultdef{slpips/excavator_C_sensorOpen-lpips}{mid_lpips}{0.075}{}{1}
\resultdef{slpips/excavator_C_sensorOpen-lpips}{mid_mask_lpips}{0.115}{}{1}
\resultdef{slpips/excavator_C_sensorOpen-lpips}{mid_mask_psnr}{25.52}{}{1}
\resultdef{slpips/excavator_C_sensorOpen-lpips}{mid_mask_ssim}{0.781}{}{1}
\resultdef{slpips/excavator_C_sensorOpen-lpips}{mid_psnr}{30.61}{}{1}
\resultdef{slpips/excavator_C_sensorOpen-lpips}{mid_ssim}{0.908}{}{1}
\resultdef{slpips/excavator_C_sensorOpen-lpips}{n_dynamic}{46254}{}{1}
\resultdef{slpips/excavator_C_sensorOpen-lpips}{n_static}{77823}{}{1}
\resultdef{slpips/excavator_C_sensorOpen-lpips}{psnr}{31.81}{}{1}
\resultdef{slpips/excavator_C_sensorOpen-lpips}{sensor_c_neg}{0.130}{}{1}
\resultdef{slpips/excavator_C_sensorOpen-lpips}{sensor_c_pos}{0.125}{}{1}
\resultdef{slpips/excavator_C_sensorOpen-lpips}{sensor_warp_max_dev}{0.252}{}{1}
\resultdef{slpips/excavator_C_sensorOpen-lpips}{ssim}{0.916}{}{1}
\resultdef{slpips/excavator_C_sensorOpen-lpips}{train_minutes}{149}{}{1}
\resultdef{slpips/excavator_D_sensorOpen-lpips}{iter_ms_p50}{330}{}{1}
\resultdef{slpips/excavator_D_sensorOpen-lpips}{iter_ms_p95}{379}{}{1}
\resultdef{slpips/excavator_D_sensorOpen-lpips}{lpips}{0.091}{}{1}
\resultdef{slpips/excavator_D_sensorOpen-lpips}{mask_lpips}{0.136}{}{1}
\resultdef{slpips/excavator_D_sensorOpen-lpips}{mask_psnr}{24.37}{}{1}
\resultdef{slpips/excavator_D_sensorOpen-lpips}{mask_ssim}{0.758}{}{1}
\resultdef{slpips/excavator_D_sensorOpen-lpips}{mid_lpips}{0.119}{}{1}
\resultdef{slpips/excavator_D_sensorOpen-lpips}{mid_mask_lpips}{0.172}{}{1}
\resultdef{slpips/excavator_D_sensorOpen-lpips}{mid_mask_psnr}{22.94}{}{1}
\resultdef{slpips/excavator_D_sensorOpen-lpips}{mid_mask_ssim}{0.731}{}{1}
\resultdef{slpips/excavator_D_sensorOpen-lpips}{mid_psnr}{28.14}{}{1}
\resultdef{slpips/excavator_D_sensorOpen-lpips}{mid_ssim}{0.886}{}{1}
\resultdef{slpips/excavator_D_sensorOpen-lpips}{n_dynamic}{44639}{}{1}
\resultdef{slpips/excavator_D_sensorOpen-lpips}{n_static}{95831}{}{1}
\resultdef{slpips/excavator_D_sensorOpen-lpips}{psnr}{29.49}{}{1}
\resultdef{slpips/excavator_D_sensorOpen-lpips}{sensor_c_neg}{0.119}{}{1}
\resultdef{slpips/excavator_D_sensorOpen-lpips}{sensor_c_pos}{0.116}{}{1}
\resultdef{slpips/excavator_D_sensorOpen-lpips}{sensor_warp_max_dev}{0.283}{}{1}
\resultdef{slpips/excavator_D_sensorOpen-lpips}{ssim}{0.898}{}{1}
\resultdef{slpips/excavator_D_sensorOpen-lpips}{train_minutes}{144}{}{1}
\resultdef{slpips/jeep_posefix_C_sensorOpen-lpips}{iter_ms_p50}{274}{}{1}
\resultdef{slpips/jeep_posefix_C_sensorOpen-lpips}{iter_ms_p95}{320}{}{1}
\resultdef{slpips/jeep_posefix_C_sensorOpen-lpips}{lpips}{0.031}{}{1}
\resultdef{slpips/jeep_posefix_C_sensorOpen-lpips}{mask_lpips}{0.081}{}{1}
\resultdef{slpips/jeep_posefix_C_sensorOpen-lpips}{mask_psnr}{25.78}{}{1}
\resultdef{slpips/jeep_posefix_C_sensorOpen-lpips}{mask_ssim}{0.738}{}{1}
\resultdef{slpips/jeep_posefix_C_sensorOpen-lpips}{mid_lpips}{0.036}{}{1}
\resultdef{slpips/jeep_posefix_C_sensorOpen-lpips}{mid_mask_lpips}{0.093}{}{1}
\resultdef{slpips/jeep_posefix_C_sensorOpen-lpips}{mid_mask_psnr}{25.28}{}{1}
\resultdef{slpips/jeep_posefix_C_sensorOpen-lpips}{mid_mask_ssim}{0.718}{}{1}
\resultdef{slpips/jeep_posefix_C_sensorOpen-lpips}{mid_psnr}{30.35}{}{1}
\resultdef{slpips/jeep_posefix_C_sensorOpen-lpips}{mid_ssim}{0.876}{}{1}
\resultdef{slpips/jeep_posefix_C_sensorOpen-lpips}{n_dynamic}{32713}{}{1}
\resultdef{slpips/jeep_posefix_C_sensorOpen-lpips}{n_static}{107508}{}{1}
\resultdef{slpips/jeep_posefix_C_sensorOpen-lpips}{psnr}{30.95}{}{1}
\resultdef{slpips/jeep_posefix_C_sensorOpen-lpips}{sensor_c_neg}{0.109}{}{1}
\resultdef{slpips/jeep_posefix_C_sensorOpen-lpips}{sensor_c_pos}{0.107}{}{1}
\resultdef{slpips/jeep_posefix_C_sensorOpen-lpips}{sensor_warp_max_dev}{0.259}{}{1}
\resultdef{slpips/jeep_posefix_C_sensorOpen-lpips}{ssim}{0.882}{}{1}
\resultdef{slpips/jeep_posefix_C_sensorOpen-lpips}{train_minutes}{122}{}{1}
\resultdef{slpips/sunflower_C_sensorOpen-lpips}{iter_ms_p50}{289}{}{1}
\resultdef{slpips/sunflower_C_sensorOpen-lpips}{iter_ms_p95}{341}{}{1}
\resultdef{slpips/sunflower_C_sensorOpen-lpips}{lpips}{0.032}{}{1}
\resultdef{slpips/sunflower_C_sensorOpen-lpips}{mask_lpips}{0.066}{}{1}
\resultdef{slpips/sunflower_C_sensorOpen-lpips}{mask_psnr}{24.36}{}{1}
\resultdef{slpips/sunflower_C_sensorOpen-lpips}{mask_ssim}{0.773}{}{1}
\resultdef{slpips/sunflower_C_sensorOpen-lpips}{mid_lpips}{0.042}{}{1}
\resultdef{slpips/sunflower_C_sensorOpen-lpips}{mid_mask_lpips}{0.088}{}{1}
\resultdef{slpips/sunflower_C_sensorOpen-lpips}{mid_mask_psnr}{22.72}{}{1}
\resultdef{slpips/sunflower_C_sensorOpen-lpips}{mid_mask_ssim}{0.745}{}{1}
\resultdef{slpips/sunflower_C_sensorOpen-lpips}{mid_psnr}{29.57}{}{1}
\resultdef{slpips/sunflower_C_sensorOpen-lpips}{mid_ssim}{0.890}{}{1}
\resultdef{slpips/sunflower_C_sensorOpen-lpips}{n_dynamic}{16357}{}{1}
\resultdef{slpips/sunflower_C_sensorOpen-lpips}{n_static}{148434}{}{1}
\resultdef{slpips/sunflower_C_sensorOpen-lpips}{psnr}{30.46}{}{1}
\resultdef{slpips/sunflower_C_sensorOpen-lpips}{sensor_c_neg}{0.115}{}{1}
\resultdef{slpips/sunflower_C_sensorOpen-lpips}{sensor_c_pos}{0.115}{}{1}
\resultdef{slpips/sunflower_C_sensorOpen-lpips}{sensor_warp_max_dev}{0.240}{}{1}
\resultdef{slpips/sunflower_C_sensorOpen-lpips}{ssim}{0.894}{}{1}
\resultdef{slpips/sunflower_C_sensorOpen-lpips}{train_minutes}{128}{}{1}
\resultdef{speed/bird_C_speed_fast}{iter_ms_p50}{146}{}{1}
\resultdef{speed/bird_C_speed_fast}{iter_ms_p95}{350}{}{1}
\resultdef{speed/bird_C_speed_fast}{lpips}{0.056}{}{1}
\resultdef{speed/bird_C_speed_fast}{mask_lpips}{0.118}{}{1}
\resultdef{speed/bird_C_speed_fast}{mask_psnr}{25.98}{}{1}
\resultdef{speed/bird_C_speed_fast}{mask_ssim}{0.739}{}{1}
\resultdef{speed/bird_C_speed_fast}{mid_lpips}{0.065}{}{1}
\resultdef{speed/bird_C_speed_fast}{mid_mask_lpips}{0.146}{}{1}
\resultdef{speed/bird_C_speed_fast}{mid_mask_psnr}{24.41}{}{1}
\resultdef{speed/bird_C_speed_fast}{mid_mask_ssim}{0.712}{}{1}
\resultdef{speed/bird_C_speed_fast}{mid_psnr}{31.52}{}{1}
\resultdef{speed/bird_C_speed_fast}{mid_ssim}{0.892}{}{1}
\resultdef{speed/bird_C_speed_fast}{n_dynamic}{43958}{}{1}
\resultdef{speed/bird_C_speed_fast}{n_static}{52549}{}{1}
\resultdef{speed/bird_C_speed_fast}{psnr}{32.69}{}{1}
\resultdef{speed/bird_C_speed_fast}{sensor_c_neg}{0.105}{}{1}
\resultdef{speed/bird_C_speed_fast}{sensor_c_pos}{0.102}{}{1}
\resultdef{speed/bird_C_speed_fast}{sensor_warp_max_dev}{0.252}{}{1}
\resultdef{speed/bird_C_speed_fast}{ssim}{0.897}{}{1}
\resultdef{speed/bird_C_speed_fast}{train_minutes}{80}{}{1}
\resultdef{speed/jeep_posefix_C_speed_fast}{iter_ms_p50}{38}{}{1}
\resultdef{speed/jeep_posefix_C_speed_fast}{iter_ms_p95}{79}{}{1}
\resultdef{speed/jeep_posefix_C_speed_fast}{lpips}{0.048}{}{1}
\resultdef{speed/jeep_posefix_C_speed_fast}{mask_lpips}{0.095}{}{1}
\resultdef{speed/jeep_posefix_C_speed_fast}{mask_psnr}{25.93}{}{1}
\resultdef{speed/jeep_posefix_C_speed_fast}{mask_ssim}{0.745}{}{1}
\resultdef{speed/jeep_posefix_C_speed_fast}{mid_lpips}{0.052}{}{1}
\resultdef{speed/jeep_posefix_C_speed_fast}{mid_mask_lpips}{0.103}{}{1}
\resultdef{speed/jeep_posefix_C_speed_fast}{mid_mask_psnr}{25.37}{}{1}
\resultdef{speed/jeep_posefix_C_speed_fast}{mid_mask_ssim}{0.726}{}{1}
\resultdef{speed/jeep_posefix_C_speed_fast}{mid_psnr}{30.11}{}{1}
\resultdef{speed/jeep_posefix_C_speed_fast}{mid_ssim}{0.876}{}{1}
\resultdef{speed/jeep_posefix_C_speed_fast}{n_dynamic}{33651}{}{1}
\resultdef{speed/jeep_posefix_C_speed_fast}{n_static}{61690}{}{1}
\resultdef{speed/jeep_posefix_C_speed_fast}{psnr}{30.80}{}{1}
\resultdef{speed/jeep_posefix_C_speed_fast}{sensor_c_neg}{0.109}{}{1}
\resultdef{speed/jeep_posefix_C_speed_fast}{sensor_c_pos}{0.108}{}{1}
\resultdef{speed/jeep_posefix_C_speed_fast}{sensor_warp_max_dev}{0.256}{}{1}
\resultdef{speed/jeep_posefix_C_speed_fast}{ssim}{0.882}{}{1}
\resultdef{speed/jeep_posefix_C_speed_fast}{train_minutes}{21}{}{1}
\resultdef{spinev/bird_C_finalstack_F1}{iter_ms_p50}{186}{}{1}
\resultdef{spinev/bird_C_finalstack_F1}{iter_ms_p95}{225}{}{1}
\resultdef{spinev/bird_C_finalstack_F1}{lpips}{0.050}{}{1}
\resultdef{spinev/bird_C_finalstack_F1}{mask_lpips}{0.114}{}{1}
\resultdef{spinev/bird_C_finalstack_F1}{mask_psnr}{26.19}{}{1}
\resultdef{spinev/bird_C_finalstack_F1}{mask_ssim}{0.744}{}{1}
\resultdef{spinev/bird_C_finalstack_F1}{mid_lpips}{0.058}{}{1}
\resultdef{spinev/bird_C_finalstack_F1}{mid_mask_lpips}{0.141}{}{1}
\resultdef{spinev/bird_C_finalstack_F1}{mid_mask_psnr}{24.84}{}{1}
\resultdef{spinev/bird_C_finalstack_F1}{mid_mask_ssim}{0.723}{}{1}
\resultdef{spinev/bird_C_finalstack_F1}{mid_psnr}{32.18}{}{1}
\resultdef{spinev/bird_C_finalstack_F1}{mid_ssim}{0.895}{}{1}
\resultdef{spinev/bird_C_finalstack_F1}{n_dynamic}{43630}{}{1}
\resultdef{spinev/bird_C_finalstack_F1}{n_static}{89993}{}{1}
\resultdef{spinev/bird_C_finalstack_F1}{psnr}{33.16}{}{1}
\resultdef{spinev/bird_C_finalstack_F1}{sensor_c_neg}{0.105}{}{1}
\resultdef{spinev/bird_C_finalstack_F1}{sensor_c_pos}{0.103}{}{1}
\resultdef{spinev/bird_C_finalstack_F1}{sensor_warp_max_dev}{0.248}{}{1}
\resultdef{spinev/bird_C_finalstack_F1}{ssim}{0.899}{}{1}
\resultdef{spinev/bird_C_finalstack_F1}{train_minutes}{79}{}{1}
\resultdef{spinev/bird_C_spinev_F}{iter_ms_p50}{245}{}{1}
\resultdef{spinev/bird_C_spinev_F}{iter_ms_p95}{339}{}{1}
\resultdef{spinev/bird_C_spinev_F}{lpips}{0.053}{}{1}
\resultdef{spinev/bird_C_spinev_F}{mask_lpips}{0.117}{}{1}
\resultdef{spinev/bird_C_spinev_F}{mask_psnr}{26.51}{}{1}
\resultdef{spinev/bird_C_spinev_F}{mask_ssim}{0.746}{}{1}
\resultdef{spinev/bird_C_spinev_F}{mid_lpips}{0.061}{}{1}
\resultdef{spinev/bird_C_spinev_F}{mid_mask_lpips}{0.135}{}{1}
\resultdef{spinev/bird_C_spinev_F}{mid_mask_psnr}{25.68}{}{1}
\resultdef{spinev/bird_C_spinev_F}{mid_mask_ssim}{0.730}{}{1}
\resultdef{spinev/bird_C_spinev_F}{mid_psnr}{32.59}{}{1}
\resultdef{spinev/bird_C_spinev_F}{mid_ssim}{0.895}{}{1}
\resultdef{spinev/bird_C_spinev_F}{n_dynamic}{47599}{}{1}
\resultdef{spinev/bird_C_spinev_F}{n_static}{104117}{}{1}
\resultdef{spinev/bird_C_spinev_F}{psnr}{33.23}{}{1}
\resultdef{spinev/bird_C_spinev_F}{sensor_c_neg}{0.106}{}{1}
\resultdef{spinev/bird_C_spinev_F}{sensor_c_pos}{0.103}{}{1}
\resultdef{spinev/bird_C_spinev_F}{sensor_warp_max_dev}{0.248}{}{1}
\resultdef{spinev/bird_C_spinev_F}{ssim}{0.899}{}{1}
\resultdef{spinev/bird_C_spinev_F}{train_minutes}{108}{}{1}
\resultdef{spinev/bird_C_spinev_P}{iter_ms_p50}{308}{}{1}
\resultdef{spinev/bird_C_spinev_P}{iter_ms_p95}{465}{}{1}
\resultdef{spinev/bird_C_spinev_P}{lpips}{0.050}{}{1}
\resultdef{spinev/bird_C_spinev_P}{mask_lpips}{0.114}{}{1}
\resultdef{spinev/bird_C_spinev_P}{mask_psnr}{26.42}{}{1}
\resultdef{spinev/bird_C_spinev_P}{mask_ssim}{0.746}{}{1}
\resultdef{spinev/bird_C_spinev_P}{mid_lpips}{0.059}{}{1}
\resultdef{spinev/bird_C_spinev_P}{mid_mask_lpips}{0.140}{}{1}
\resultdef{spinev/bird_C_spinev_P}{mid_mask_psnr}{25.27}{}{1}
\resultdef{spinev/bird_C_spinev_P}{mid_mask_ssim}{0.727}{}{1}
\resultdef{spinev/bird_C_spinev_P}{mid_psnr}{32.38}{}{1}
\resultdef{spinev/bird_C_spinev_P}{mid_ssim}{0.896}{}{1}
\resultdef{spinev/bird_C_spinev_P}{n_dynamic}{72587}{}{1}
\resultdef{spinev/bird_C_spinev_P}{n_static}{70420}{}{1}
\resultdef{spinev/bird_C_spinev_P}{psnr}{33.27}{}{1}
\resultdef{spinev/bird_C_spinev_P}{sensor_c_neg}{0.106}{}{1}
\resultdef{spinev/bird_C_spinev_P}{sensor_c_pos}{0.103}{}{1}
\resultdef{spinev/bird_C_spinev_P}{sensor_warp_max_dev}{0.247}{}{1}
\resultdef{spinev/bird_C_spinev_P}{ssim}{0.900}{}{1}
\resultdef{spinev/bird_C_spinev_P}{train_minutes}{134}{}{1}
\resultdef{spinev/bird_C_spinev_PA}{iter_ms_p50}{268}{}{1}
\resultdef{spinev/bird_C_spinev_PA}{iter_ms_p95}{384}{}{1}
\resultdef{spinev/bird_C_spinev_PA}{lpips}{0.052}{}{1}
\resultdef{spinev/bird_C_spinev_PA}{mask_lpips}{0.116}{}{1}
\resultdef{spinev/bird_C_spinev_PA}{mask_psnr}{26.29}{}{1}
\resultdef{spinev/bird_C_spinev_PA}{mask_ssim}{0.745}{}{1}
\resultdef{spinev/bird_C_spinev_PA}{mid_lpips}{0.061}{}{1}
\resultdef{spinev/bird_C_spinev_PA}{mid_mask_lpips}{0.145}{}{1}
\resultdef{spinev/bird_C_spinev_PA}{mid_mask_psnr}{24.98}{}{1}
\resultdef{spinev/bird_C_spinev_PA}{mid_mask_ssim}{0.724}{}{1}
\resultdef{spinev/bird_C_spinev_PA}{mid_psnr}{32.15}{}{1}
\resultdef{spinev/bird_C_spinev_PA}{mid_ssim}{0.895}{}{1}
\resultdef{spinev/bird_C_spinev_PA}{n_dynamic}{52352}{}{1}
\resultdef{spinev/bird_C_spinev_PA}{n_static}{75275}{}{1}
\resultdef{spinev/bird_C_spinev_PA}{psnr}{33.11}{}{1}
\resultdef{spinev/bird_C_spinev_PA}{sensor_c_neg}{0.105}{}{1}
\resultdef{spinev/bird_C_spinev_PA}{sensor_c_pos}{0.103}{}{1}
\resultdef{spinev/bird_C_spinev_PA}{sensor_warp_max_dev}{0.248}{}{1}
\resultdef{spinev/bird_C_spinev_PA}{ssim}{0.899}{}{1}
\resultdef{spinev/bird_C_spinev_PA}{train_minutes}{119}{}{1}
\resultdef{spinev/bird_C_spinev_PC}{iter_ms_p50}{279}{}{1}
\resultdef{spinev/bird_C_spinev_PC}{iter_ms_p95}{407}{}{1}
\resultdef{spinev/bird_C_spinev_PC}{lpips}{0.051}{}{1}
\resultdef{spinev/bird_C_spinev_PC}{mask_lpips}{0.115}{}{1}
\resultdef{spinev/bird_C_spinev_PC}{mask_psnr}{26.45}{}{1}
\resultdef{spinev/bird_C_spinev_PC}{mask_ssim}{0.746}{}{1}
\resultdef{spinev/bird_C_spinev_PC}{mid_lpips}{0.059}{}{1}
\resultdef{spinev/bird_C_spinev_PC}{mid_mask_lpips}{0.142}{}{1}
\resultdef{spinev/bird_C_spinev_PC}{mid_mask_psnr}{25.21}{}{1}
\resultdef{spinev/bird_C_spinev_PC}{mid_mask_ssim}{0.725}{}{1}
\resultdef{spinev/bird_C_spinev_PC}{mid_psnr}{32.39}{}{1}
\resultdef{spinev/bird_C_spinev_PC}{mid_ssim}{0.895}{}{1}
\resultdef{spinev/bird_C_spinev_PC}{n_dynamic}{59364}{}{1}
\resultdef{spinev/bird_C_spinev_PC}{n_static}{70431}{}{1}
\resultdef{spinev/bird_C_spinev_PC}{psnr}{33.28}{}{1}
\resultdef{spinev/bird_C_spinev_PC}{sensor_c_neg}{0.106}{}{1}
\resultdef{spinev/bird_C_spinev_PC}{sensor_c_pos}{0.103}{}{1}
\resultdef{spinev/bird_C_spinev_PC}{sensor_warp_max_dev}{0.247}{}{1}
\resultdef{spinev/bird_C_spinev_PC}{ssim}{0.899}{}{1}
\resultdef{spinev/bird_C_spinev_PC}{train_minutes}{125}{}{1}
\resultdef{spinev/bird_D_finalstack_F1}{iter_ms_p50}{188}{}{1}
\resultdef{spinev/bird_D_finalstack_F1}{iter_ms_p95}{229}{}{1}
\resultdef{spinev/bird_D_finalstack_F1}{lpips}{0.079}{}{1}
\resultdef{spinev/bird_D_finalstack_F1}{mask_lpips}{0.178}{}{1}
\resultdef{spinev/bird_D_finalstack_F1}{mask_psnr}{23.70}{}{1}
\resultdef{spinev/bird_D_finalstack_F1}{mask_ssim}{0.692}{}{1}
\resultdef{spinev/bird_D_finalstack_F1}{mid_lpips}{0.097}{}{1}
\resultdef{spinev/bird_D_finalstack_F1}{mid_mask_lpips}{0.214}{}{1}
\resultdef{spinev/bird_D_finalstack_F1}{mid_mask_psnr}{23.33}{}{1}
\resultdef{spinev/bird_D_finalstack_F1}{mid_mask_ssim}{0.690}{}{1}
\resultdef{spinev/bird_D_finalstack_F1}{mid_psnr}{29.69}{}{1}
\resultdef{spinev/bird_D_finalstack_F1}{mid_ssim}{0.872}{}{1}
\resultdef{spinev/bird_D_finalstack_F1}{n_dynamic}{84522}{}{1}
\resultdef{spinev/bird_D_finalstack_F1}{n_static}{103503}{}{1}
\resultdef{spinev/bird_D_finalstack_F1}{psnr}{30.48}{}{1}
\resultdef{spinev/bird_D_finalstack_F1}{sensor_c_neg}{0.098}{}{1}
\resultdef{spinev/bird_D_finalstack_F1}{sensor_c_pos}{0.096}{}{1}
\resultdef{spinev/bird_D_finalstack_F1}{sensor_warp_max_dev}{0.296}{}{1}
\resultdef{spinev/bird_D_finalstack_F1}{ssim}{0.879}{}{1}
\resultdef{spinev/bird_D_finalstack_F1}{train_minutes}{80}{}{1}
\resultdef{spinev/bird_D_spinev_F}{iter_ms_p50}{272}{}{1}
\resultdef{spinev/bird_D_spinev_F}{iter_ms_p95}{395}{}{1}
\resultdef{spinev/bird_D_spinev_F}{lpips}{0.085}{}{1}
\resultdef{spinev/bird_D_spinev_F}{mask_lpips}{0.183}{}{1}
\resultdef{spinev/bird_D_spinev_F}{mask_psnr}{24.12}{}{1}
\resultdef{spinev/bird_D_spinev_F}{mask_ssim}{0.693}{}{1}
\resultdef{spinev/bird_D_spinev_F}{mid_lpips}{0.101}{}{1}
\resultdef{spinev/bird_D_spinev_F}{mid_mask_lpips}{0.205}{}{1}
\resultdef{spinev/bird_D_spinev_F}{mid_mask_psnr}{24.13}{}{1}
\resultdef{spinev/bird_D_spinev_F}{mid_mask_ssim}{0.696}{}{1}
\resultdef{spinev/bird_D_spinev_F}{mid_psnr}{30.07}{}{1}
\resultdef{spinev/bird_D_spinev_F}{mid_ssim}{0.872}{}{1}
\resultdef{spinev/bird_D_spinev_F}{n_dynamic}{63019}{}{1}
\resultdef{spinev/bird_D_spinev_F}{n_static}{134209}{}{1}
\resultdef{spinev/bird_D_spinev_F}{psnr}{30.61}{}{1}
\resultdef{spinev/bird_D_spinev_F}{sensor_c_neg}{0.098}{}{1}
\resultdef{spinev/bird_D_spinev_F}{sensor_c_pos}{0.097}{}{1}
\resultdef{spinev/bird_D_spinev_F}{sensor_warp_max_dev}{0.295}{}{1}
\resultdef{spinev/bird_D_spinev_F}{ssim}{0.877}{}{1}
\resultdef{spinev/bird_D_spinev_F}{train_minutes}{119}{}{1}
\resultdef{spinev/bird_D_spinev_P}{iter_ms_p50}{296}{}{1}
\resultdef{spinev/bird_D_spinev_P}{iter_ms_p95}{446}{}{1}
\resultdef{spinev/bird_D_spinev_P}{lpips}{0.085}{}{1}
\resultdef{spinev/bird_D_spinev_P}{mask_lpips}{0.184}{}{1}
\resultdef{spinev/bird_D_spinev_P}{mask_psnr}{23.73}{}{1}
\resultdef{spinev/bird_D_spinev_P}{mask_ssim}{0.687}{}{1}
\resultdef{spinev/bird_D_spinev_P}{mid_lpips}{0.101}{}{1}
\resultdef{spinev/bird_D_spinev_P}{mid_mask_lpips}{0.209}{}{1}
\resultdef{spinev/bird_D_spinev_P}{mid_mask_psnr}{23.78}{}{1}
\resultdef{spinev/bird_D_spinev_P}{mid_mask_ssim}{0.690}{}{1}
\resultdef{spinev/bird_D_spinev_P}{mid_psnr}{29.80}{}{1}
\resultdef{spinev/bird_D_spinev_P}{mid_ssim}{0.869}{}{1}
\resultdef{spinev/bird_D_spinev_P}{n_dynamic}{67345}{}{1}
\resultdef{spinev/bird_D_spinev_P}{n_static}{128373}{}{1}
\resultdef{spinev/bird_D_spinev_P}{psnr}{30.38}{}{1}
\resultdef{spinev/bird_D_spinev_P}{sensor_c_neg}{0.098}{}{1}
\resultdef{spinev/bird_D_spinev_P}{sensor_c_pos}{0.096}{}{1}
\resultdef{spinev/bird_D_spinev_P}{sensor_warp_max_dev}{0.295}{}{1}
\resultdef{spinev/bird_D_spinev_P}{ssim}{0.876}{}{1}
\resultdef{spinev/bird_D_spinev_P}{train_minutes}{131}{}{1}
\resultdef{spinev/bird_D_spinev_PA}{iter_ms_p50}{347}{}{1}
\resultdef{spinev/bird_D_spinev_PA}{iter_ms_p95}{539}{}{1}
\resultdef{spinev/bird_D_spinev_PA}{lpips}{0.083}{}{1}
\resultdef{spinev/bird_D_spinev_PA}{mask_lpips}{0.181}{}{1}
\resultdef{spinev/bird_D_spinev_PA}{mask_psnr}{23.78}{}{1}
\resultdef{spinev/bird_D_spinev_PA}{mask_ssim}{0.690}{}{1}
\resultdef{spinev/bird_D_spinev_PA}{mid_lpips}{0.099}{}{1}
\resultdef{spinev/bird_D_spinev_PA}{mid_mask_lpips}{0.213}{}{1}
\resultdef{spinev/bird_D_spinev_PA}{mid_mask_psnr}{23.48}{}{1}
\resultdef{spinev/bird_D_spinev_PA}{mid_mask_ssim}{0.691}{}{1}
\resultdef{spinev/bird_D_spinev_PA}{mid_psnr}{29.83}{}{1}
\resultdef{spinev/bird_D_spinev_PA}{mid_ssim}{0.873}{}{1}
\resultdef{spinev/bird_D_spinev_PA}{n_dynamic}{89374}{}{1}
\resultdef{spinev/bird_D_spinev_PA}{n_static}{99159}{}{1}
\resultdef{spinev/bird_D_spinev_PA}{psnr}{30.50}{}{1}
\resultdef{spinev/bird_D_spinev_PA}{sensor_c_neg}{0.098}{}{1}
\resultdef{spinev/bird_D_spinev_PA}{sensor_c_pos}{0.097}{}{1}
\resultdef{spinev/bird_D_spinev_PA}{sensor_warp_max_dev}{0.294}{}{1}
\resultdef{spinev/bird_D_spinev_PA}{ssim}{0.878}{}{1}
\resultdef{spinev/bird_D_spinev_PA}{train_minutes}{156}{}{1}
\resultdef{spinev/bird_D_spinev_PC}{iter_ms_p50}{343}{}{1}
\resultdef{spinev/bird_D_spinev_PC}{iter_ms_p95}{531}{}{1}
\resultdef{spinev/bird_D_spinev_PC}{lpips}{0.083}{}{1}
\resultdef{spinev/bird_D_spinev_PC}{mask_lpips}{0.181}{}{1}
\resultdef{spinev/bird_D_spinev_PC}{mask_psnr}{23.81}{}{1}
\resultdef{spinev/bird_D_spinev_PC}{mask_ssim}{0.691}{}{1}
\resultdef{spinev/bird_D_spinev_PC}{mid_lpips}{0.100}{}{1}
\resultdef{spinev/bird_D_spinev_PC}{mid_mask_lpips}{0.213}{}{1}
\resultdef{spinev/bird_D_spinev_PC}{mid_mask_psnr}{23.67}{}{1}
\resultdef{spinev/bird_D_spinev_PC}{mid_mask_ssim}{0.693}{}{1}
\resultdef{spinev/bird_D_spinev_PC}{mid_psnr}{29.76}{}{1}
\resultdef{spinev/bird_D_spinev_PC}{mid_ssim}{0.871}{}{1}
\resultdef{spinev/bird_D_spinev_PC}{n_dynamic}{82410}{}{1}
\resultdef{spinev/bird_D_spinev_PC}{n_static}{114040}{}{1}
\resultdef{spinev/bird_D_spinev_PC}{psnr}{30.45}{}{1}
\resultdef{spinev/bird_D_spinev_PC}{sensor_c_neg}{0.098}{}{1}
\resultdef{spinev/bird_D_spinev_PC}{sensor_c_pos}{0.097}{}{1}
\resultdef{spinev/bird_D_spinev_PC}{sensor_warp_max_dev}{0.295}{}{1}
\resultdef{spinev/bird_D_spinev_PC}{ssim}{0.877}{}{1}
\resultdef{spinev/bird_D_spinev_PC}{train_minutes}{156}{}{1}
\resultdef{spinev/jeep_posefix_D_finalstack_F1}{iter_ms_p50}{201}{}{1}
\resultdef{spinev/jeep_posefix_D_finalstack_F1}{iter_ms_p95}{236}{}{1}
\resultdef{spinev/jeep_posefix_D_finalstack_F1}{lpips}{0.072}{}{1}
\resultdef{spinev/jeep_posefix_D_finalstack_F1}{mask_lpips}{0.156}{}{1}
\resultdef{spinev/jeep_posefix_D_finalstack_F1}{mask_psnr}{22.97}{}{1}
\resultdef{spinev/jeep_posefix_D_finalstack_F1}{mask_ssim}{0.653}{}{1}
\resultdef{spinev/jeep_posefix_D_finalstack_F1}{mid_lpips}{0.076}{}{1}
\resultdef{spinev/jeep_posefix_D_finalstack_F1}{mid_mask_lpips}{0.180}{}{1}
\resultdef{spinev/jeep_posefix_D_finalstack_F1}{mid_mask_psnr}{22.26}{}{1}
\resultdef{spinev/jeep_posefix_D_finalstack_F1}{mid_mask_ssim}{0.624}{}{1}
\resultdef{spinev/jeep_posefix_D_finalstack_F1}{mid_psnr}{27.92}{}{1}
\resultdef{spinev/jeep_posefix_D_finalstack_F1}{mid_ssim}{0.847}{}{1}
\resultdef{spinev/jeep_posefix_D_finalstack_F1}{n_dynamic}{37645}{}{1}
\resultdef{spinev/jeep_posefix_D_finalstack_F1}{n_static}{116627}{}{1}
\resultdef{spinev/jeep_posefix_D_finalstack_F1}{psnr}{28.44}{}{1}
\resultdef{spinev/jeep_posefix_D_finalstack_F1}{sensor_c_neg}{0.102}{}{1}
\resultdef{spinev/jeep_posefix_D_finalstack_F1}{sensor_c_pos}{0.101}{}{1}
\resultdef{spinev/jeep_posefix_D_finalstack_F1}{sensor_warp_max_dev}{0.291}{}{1}
\resultdef{spinev/jeep_posefix_D_finalstack_F1}{ssim}{0.855}{}{1}
\resultdef{spinev/jeep_posefix_D_finalstack_F1}{train_minutes}{84}{}{1}
\resultdef{spinev/jeep_posefix_D_spinev_F}{iter_ms_p50}{251}{}{1}
\resultdef{spinev/jeep_posefix_D_spinev_F}{iter_ms_p95}{333}{}{1}
\resultdef{spinev/jeep_posefix_D_spinev_F}{lpips}{0.070}{}{1}
\resultdef{spinev/jeep_posefix_D_spinev_F}{mask_lpips}{0.145}{}{1}
\resultdef{spinev/jeep_posefix_D_spinev_F}{mask_psnr}{23.20}{}{1}
\resultdef{spinev/jeep_posefix_D_spinev_F}{mask_ssim}{0.654}{}{1}
\resultdef{spinev/jeep_posefix_D_spinev_F}{mid_lpips}{0.081}{}{1}
\resultdef{spinev/jeep_posefix_D_spinev_F}{mid_mask_lpips}{0.175}{}{1}
\resultdef{spinev/jeep_posefix_D_spinev_F}{mid_mask_psnr}{22.17}{}{1}
\resultdef{spinev/jeep_posefix_D_spinev_F}{mid_mask_ssim}{0.616}{}{1}
\resultdef{spinev/jeep_posefix_D_spinev_F}{mid_psnr}{27.98}{}{1}
\resultdef{spinev/jeep_posefix_D_spinev_F}{mid_ssim}{0.847}{}{1}
\resultdef{spinev/jeep_posefix_D_spinev_F}{n_dynamic}{27054}{}{1}
\resultdef{spinev/jeep_posefix_D_spinev_F}{n_static}{119346}{}{1}
\resultdef{spinev/jeep_posefix_D_spinev_F}{psnr}{28.81}{}{1}
\resultdef{spinev/jeep_posefix_D_spinev_F}{sensor_c_neg}{0.102}{}{1}
\resultdef{spinev/jeep_posefix_D_spinev_F}{sensor_c_pos}{0.101}{}{1}
\resultdef{spinev/jeep_posefix_D_spinev_F}{sensor_warp_max_dev}{0.290}{}{1}
\resultdef{spinev/jeep_posefix_D_spinev_F}{ssim}{0.857}{}{1}
\resultdef{spinev/jeep_posefix_D_spinev_F}{train_minutes}{109}{}{1}
\resultdef{spinev/jeep_posefix_D_spinev_P}{iter_ms_p50}{306}{}{1}
\resultdef{spinev/jeep_posefix_D_spinev_P}{iter_ms_p95}{444}{}{1}
\resultdef{spinev/jeep_posefix_D_spinev_P}{lpips}{0.063}{}{1}
\resultdef{spinev/jeep_posefix_D_spinev_P}{mask_lpips}{0.148}{}{1}
\resultdef{spinev/jeep_posefix_D_spinev_P}{mask_psnr}{23.44}{}{1}
\resultdef{spinev/jeep_posefix_D_spinev_P}{mask_ssim}{0.658}{}{1}
\resultdef{spinev/jeep_posefix_D_spinev_P}{mid_lpips}{0.071}{}{1}
\resultdef{spinev/jeep_posefix_D_spinev_P}{mid_mask_lpips}{0.177}{}{1}
\resultdef{spinev/jeep_posefix_D_spinev_P}{mid_mask_psnr}{22.53}{}{1}
\resultdef{spinev/jeep_posefix_D_spinev_P}{mid_mask_ssim}{0.624}{}{1}
\resultdef{spinev/jeep_posefix_D_spinev_P}{mid_psnr}{28.25}{}{1}
\resultdef{spinev/jeep_posefix_D_spinev_P}{mid_ssim}{0.851}{}{1}
\resultdef{spinev/jeep_posefix_D_spinev_P}{n_dynamic}{50031}{}{1}
\resultdef{spinev/jeep_posefix_D_spinev_P}{n_static}{100560}{}{1}
\resultdef{spinev/jeep_posefix_D_spinev_P}{psnr}{29.04}{}{1}
\resultdef{spinev/jeep_posefix_D_spinev_P}{sensor_c_neg}{0.103}{}{1}
\resultdef{spinev/jeep_posefix_D_spinev_P}{sensor_c_pos}{0.102}{}{1}
\resultdef{spinev/jeep_posefix_D_spinev_P}{sensor_warp_max_dev}{0.289}{}{1}
\resultdef{spinev/jeep_posefix_D_spinev_P}{ssim}{0.860}{}{1}
\resultdef{spinev/jeep_posefix_D_spinev_P}{train_minutes}{133}{}{1}
\resultdef{spinev/jeep_posefix_D_spinev_PC}{iter_ms_p50}{293}{}{1}
\resultdef{spinev/jeep_posefix_D_spinev_PC}{iter_ms_p95}{417}{}{1}
\resultdef{spinev/jeep_posefix_D_spinev_PC}{lpips}{0.070}{}{1}
\resultdef{spinev/jeep_posefix_D_spinev_PC}{mask_lpips}{0.154}{}{1}
\resultdef{spinev/jeep_posefix_D_spinev_PC}{mask_psnr}{23.28}{}{1}
\resultdef{spinev/jeep_posefix_D_spinev_PC}{mask_ssim}{0.659}{}{1}
\resultdef{spinev/jeep_posefix_D_spinev_PC}{mid_lpips}{0.078}{}{1}
\resultdef{spinev/jeep_posefix_D_spinev_PC}{mid_mask_lpips}{0.182}{}{1}
\resultdef{spinev/jeep_posefix_D_spinev_PC}{mid_mask_psnr}{22.46}{}{1}
\resultdef{spinev/jeep_posefix_D_spinev_PC}{mid_mask_ssim}{0.623}{}{1}
\resultdef{spinev/jeep_posefix_D_spinev_PC}{mid_psnr}{27.87}{}{1}
\resultdef{spinev/jeep_posefix_D_spinev_PC}{mid_ssim}{0.846}{}{1}
\resultdef{spinev/jeep_posefix_D_spinev_PC}{n_dynamic}{43927}{}{1}
\resultdef{spinev/jeep_posefix_D_spinev_PC}{n_static}{122002}{}{1}
\resultdef{spinev/jeep_posefix_D_spinev_PC}{psnr}{28.63}{}{1}
\resultdef{spinev/jeep_posefix_D_spinev_PC}{sensor_c_neg}{0.102}{}{1}
\resultdef{spinev/jeep_posefix_D_spinev_PC}{sensor_c_pos}{0.101}{}{1}
\resultdef{spinev/jeep_posefix_D_spinev_PC}{sensor_warp_max_dev}{0.291}{}{1}
\resultdef{spinev/jeep_posefix_D_spinev_PC}{ssim}{0.856}{}{1}
\resultdef{spinev/jeep_posefix_D_spinev_PC}{train_minutes}{130}{}{1}
\resultdef{spinev/sunflower_C_spinev_F}{iter_ms_p50}{249}{}{1}
\resultdef{spinev/sunflower_C_spinev_F}{iter_ms_p95}{314}{}{1}
\resultdef{spinev/sunflower_C_spinev_F}{lpips}{0.046}{}{1}
\resultdef{spinev/sunflower_C_spinev_F}{mask_lpips}{0.086}{}{1}
\resultdef{spinev/sunflower_C_spinev_F}{mask_psnr}{23.66}{}{1}
\resultdef{spinev/sunflower_C_spinev_F}{mask_ssim}{0.747}{}{1}
\resultdef{spinev/sunflower_C_spinev_F}{mid_lpips}{0.052}{}{1}
\resultdef{spinev/sunflower_C_spinev_F}{mid_mask_lpips}{0.100}{}{1}
\resultdef{spinev/sunflower_C_spinev_F}{mid_mask_psnr}{22.77}{}{1}
\resultdef{spinev/sunflower_C_spinev_F}{mid_mask_ssim}{0.732}{}{1}
\resultdef{spinev/sunflower_C_spinev_F}{mid_psnr}{29.66}{}{1}
\resultdef{spinev/sunflower_C_spinev_F}{mid_ssim}{0.889}{}{1}
\resultdef{spinev/sunflower_C_spinev_F}{n_dynamic}{13463}{}{1}
\resultdef{spinev/sunflower_C_spinev_F}{n_static}{140928}{}{1}
\resultdef{spinev/sunflower_C_spinev_F}{psnr}{30.18}{}{1}
\resultdef{spinev/sunflower_C_spinev_F}{sensor_c_neg}{0.116}{}{1}
\resultdef{spinev/sunflower_C_spinev_F}{sensor_c_pos}{0.116}{}{1}
\resultdef{spinev/sunflower_C_spinev_F}{sensor_warp_max_dev}{0.238}{}{1}
\resultdef{spinev/sunflower_C_spinev_F}{ssim}{0.891}{}{1}
\resultdef{spinev/sunflower_C_spinev_F}{train_minutes}{107}{}{1}
\resultdef{spinev/sunflower_C_spinev_P}{iter_ms_p50}{263}{}{1}
\resultdef{spinev/sunflower_C_spinev_P}{iter_ms_p95}{341}{}{1}
\resultdef{spinev/sunflower_C_spinev_P}{lpips}{0.044}{}{1}
\resultdef{spinev/sunflower_C_spinev_P}{mask_lpips}{0.076}{}{1}
\resultdef{spinev/sunflower_C_spinev_P}{mask_psnr}{23.94}{}{1}
\resultdef{spinev/sunflower_C_spinev_P}{mask_ssim}{0.763}{}{1}
\resultdef{spinev/sunflower_C_spinev_P}{mid_lpips}{0.051}{}{1}
\resultdef{spinev/sunflower_C_spinev_P}{mid_mask_lpips}{0.092}{}{1}
\resultdef{spinev/sunflower_C_spinev_P}{mid_mask_psnr}{22.66}{}{1}
\resultdef{spinev/sunflower_C_spinev_P}{mid_mask_ssim}{0.744}{}{1}
\resultdef{spinev/sunflower_C_spinev_P}{mid_psnr}{29.51}{}{1}
\resultdef{spinev/sunflower_C_spinev_P}{mid_ssim}{0.890}{}{1}
\resultdef{spinev/sunflower_C_spinev_P}{n_dynamic}{14677}{}{1}
\resultdef{spinev/sunflower_C_spinev_P}{n_static}{141470}{}{1}
\resultdef{spinev/sunflower_C_spinev_P}{psnr}{30.24}{}{1}
\resultdef{spinev/sunflower_C_spinev_P}{sensor_c_neg}{0.116}{}{1}
\resultdef{spinev/sunflower_C_spinev_P}{sensor_c_pos}{0.116}{}{1}
\resultdef{spinev/sunflower_C_spinev_P}{sensor_warp_max_dev}{0.238}{}{1}
\resultdef{spinev/sunflower_C_spinev_P}{ssim}{0.893}{}{1}
\resultdef{spinev/sunflower_C_spinev_P}{train_minutes}{115}{}{1}
\resultdef{spinevpt/jeep_posefix_D_spinevpt_PT}{iter_ms_p50}{617}{}{1}
\resultdef{spinevpt/jeep_posefix_D_spinevpt_PT}{iter_ms_p95}{1469}{}{1}
\resultdef{spinevpt/jeep_posefix_D_spinevpt_PT}{lpips}{0.063}{}{1}
\resultdef{spinevpt/jeep_posefix_D_spinevpt_PT}{mask_lpips}{0.147}{}{1}
\resultdef{spinevpt/jeep_posefix_D_spinevpt_PT}{mask_psnr}{23.53}{}{1}
\resultdef{spinevpt/jeep_posefix_D_spinevpt_PT}{mask_ssim}{0.657}{}{1}
\resultdef{spinevpt/jeep_posefix_D_spinevpt_PT}{mid_lpips}{0.075}{}{1}
\resultdef{spinevpt/jeep_posefix_D_spinevpt_PT}{mid_mask_lpips}{0.179}{}{1}
\resultdef{spinevpt/jeep_posefix_D_spinevpt_PT}{mid_mask_psnr}{22.46}{}{1}
\resultdef{spinevpt/jeep_posefix_D_spinevpt_PT}{mid_mask_ssim}{0.618}{}{1}
\resultdef{spinevpt/jeep_posefix_D_spinevpt_PT}{mid_psnr}{28.17}{}{1}
\resultdef{spinevpt/jeep_posefix_D_spinevpt_PT}{mid_ssim}{0.848}{}{1}
\resultdef{spinevpt/jeep_posefix_D_spinevpt_PT}{n_dynamic}{53455}{}{1}
\resultdef{spinevpt/jeep_posefix_D_spinevpt_PT}{n_static}{92043}{}{1}
\resultdef{spinevpt/jeep_posefix_D_spinevpt_PT}{psnr}{29.23}{}{1}
\resultdef{spinevpt/jeep_posefix_D_spinevpt_PT}{sensor_c_neg}{0.102}{}{1}
\resultdef{spinevpt/jeep_posefix_D_spinevpt_PT}{sensor_c_pos}{0.101}{}{1}
\resultdef{spinevpt/jeep_posefix_D_spinevpt_PT}{sensor_warp_max_dev}{0.286}{}{1}
\resultdef{spinevpt/jeep_posefix_D_spinevpt_PT}{ssim}{0.860}{}{1}
\resultdef{spinevpt/jeep_posefix_D_spinevpt_PT}{train_minutes}{331}{}{1}
\resultdef{spinevpt/jeep_posefix_D_spinevpt_PTf}{iter_ms_p50}{478}{}{1}
\resultdef{spinevpt/jeep_posefix_D_spinevpt_PTf}{iter_ms_p95}{864}{}{1}
\resultdef{spinevpt/jeep_posefix_D_spinevpt_PTf}{lpips}{0.062}{}{1}
\resultdef{spinevpt/jeep_posefix_D_spinevpt_PTf}{mask_lpips}{0.142}{}{1}
\resultdef{spinevpt/jeep_posefix_D_spinevpt_PTf}{mask_psnr}{23.74}{}{1}
\resultdef{spinevpt/jeep_posefix_D_spinevpt_PTf}{mask_ssim}{0.662}{}{1}
\resultdef{spinevpt/jeep_posefix_D_spinevpt_PTf}{mid_lpips}{0.074}{}{1}
\resultdef{spinevpt/jeep_posefix_D_spinevpt_PTf}{mid_mask_lpips}{0.176}{}{1}
\resultdef{spinevpt/jeep_posefix_D_spinevpt_PTf}{mid_mask_psnr}{22.70}{}{1}
\resultdef{spinevpt/jeep_posefix_D_spinevpt_PTf}{mid_mask_ssim}{0.625}{}{1}
\resultdef{spinevpt/jeep_posefix_D_spinevpt_PTf}{mid_psnr}{28.27}{}{1}
\resultdef{spinevpt/jeep_posefix_D_spinevpt_PTf}{mid_ssim}{0.848}{}{1}
\resultdef{spinevpt/jeep_posefix_D_spinevpt_PTf}{n_dynamic}{31382}{}{1}
\resultdef{spinevpt/jeep_posefix_D_spinevpt_PTf}{n_static}{102797}{}{1}
\resultdef{spinevpt/jeep_posefix_D_spinevpt_PTf}{psnr}{29.28}{}{1}
\resultdef{spinevpt/jeep_posefix_D_spinevpt_PTf}{sensor_c_neg}{0.102}{}{1}
\resultdef{spinevpt/jeep_posefix_D_spinevpt_PTf}{sensor_c_pos}{0.101}{}{1}
\resultdef{spinevpt/jeep_posefix_D_spinevpt_PTf}{sensor_warp_max_dev}{0.286}{}{1}
\resultdef{spinevpt/jeep_posefix_D_spinevpt_PTf}{ssim}{0.860}{}{1}
\resultdef{spinevpt/jeep_posefix_D_spinevpt_PTf}{train_minutes}{236}{}{1}
\resultdef{spinevpt/jeep_posefix_D_spinevpt_ctl}{iter_ms_p50}{295}{}{1}
\resultdef{spinevpt/jeep_posefix_D_spinevpt_ctl}{iter_ms_p95}{750}{}{1}
\resultdef{spinevpt/jeep_posefix_D_spinevpt_ctl}{lpips}{0.062}{}{1}
\resultdef{spinevpt/jeep_posefix_D_spinevpt_ctl}{mask_lpips}{0.140}{}{1}
\resultdef{spinevpt/jeep_posefix_D_spinevpt_ctl}{mask_psnr}{23.75}{}{1}
\resultdef{spinevpt/jeep_posefix_D_spinevpt_ctl}{mask_ssim}{0.664}{}{1}
\resultdef{spinevpt/jeep_posefix_D_spinevpt_ctl}{mid_lpips}{0.074}{}{1}
\resultdef{spinevpt/jeep_posefix_D_spinevpt_ctl}{mid_mask_lpips}{0.168}{}{1}
\resultdef{spinevpt/jeep_posefix_D_spinevpt_ctl}{mid_mask_psnr}{22.68}{}{1}
\resultdef{spinevpt/jeep_posefix_D_spinevpt_ctl}{mid_mask_ssim}{0.625}{}{1}
\resultdef{spinevpt/jeep_posefix_D_spinevpt_ctl}{mid_psnr}{28.08}{}{1}
\resultdef{spinevpt/jeep_posefix_D_spinevpt_ctl}{mid_ssim}{0.847}{}{1}
\resultdef{spinevpt/jeep_posefix_D_spinevpt_ctl}{n_dynamic}{61533}{}{1}
\resultdef{spinevpt/jeep_posefix_D_spinevpt_ctl}{n_static}{99105}{}{1}
\resultdef{spinevpt/jeep_posefix_D_spinevpt_ctl}{psnr}{29.14}{}{1}
\resultdef{spinevpt/jeep_posefix_D_spinevpt_ctl}{sensor_c_neg}{0.102}{}{1}
\resultdef{spinevpt/jeep_posefix_D_spinevpt_ctl}{sensor_c_pos}{0.101}{}{1}
\resultdef{spinevpt/jeep_posefix_D_spinevpt_ctl}{sensor_warp_max_dev}{0.288}{}{1}
\resultdef{spinevpt/jeep_posefix_D_spinevpt_ctl}{ssim}{0.859}{}{1}
\resultdef{spinevpt/jeep_posefix_D_spinevpt_ctl}{train_minutes}{164}{}{1}
\resultdef{split/smk2_bird_C_evgeo}{iter_ms_p50}{15}{}{1}
\resultdef{split/smk2_bird_C_evgeo}{iter_ms_p95}{18}{}{1}
\resultdef{split/smk2_bird_C_evgeo}{lpips}{0.515}{}{1}
\resultdef{split/smk2_bird_C_evgeo}{mask_lpips}{0.598}{}{1}
\resultdef{split/smk2_bird_C_evgeo}{mask_psnr}{7.55}{}{1}
\resultdef{split/smk2_bird_C_evgeo}{mask_ssim}{0.358}{}{1}
\resultdef{split/smk2_bird_C_evgeo}{mid_lpips}{0.515}{}{1}
\resultdef{split/smk2_bird_C_evgeo}{mid_mask_lpips}{0.602}{}{1}
\resultdef{split/smk2_bird_C_evgeo}{mid_mask_psnr}{7.56}{}{1}
\resultdef{split/smk2_bird_C_evgeo}{mid_mask_ssim}{0.359}{}{1}
\resultdef{split/smk2_bird_C_evgeo}{mid_psnr}{5.22}{}{1}
\resultdef{split/smk2_bird_C_evgeo}{mid_ssim}{0.286}{}{1}
\resultdef{split/smk2_bird_C_evgeo}{n_dynamic}{46856}{}{1}
\resultdef{split/smk2_bird_C_evgeo}{n_static}{17909}{}{1}
\resultdef{split/smk2_bird_C_evgeo}{psnr}{5.22}{}{1}
\resultdef{split/smk2_bird_C_evgeo}{ssim}{0.286}{}{1}
\resultdef{split/smk2_bird_C_evgeo}{train_minutes}{1}{}{1}
\resultdef{split/smk2_jeeppf_C_evonly}{iter_ms_p50}{16}{}{1}
\resultdef{split/smk2_jeeppf_C_evonly}{iter_ms_p95}{18}{}{1}
\resultdef{split/smk2_jeeppf_C_evonly}{lpips}{0.437}{}{1}
\resultdef{split/smk2_jeeppf_C_evonly}{mask_lpips}{0.550}{}{1}
\resultdef{split/smk2_jeeppf_C_evonly}{mask_psnr}{11.07}{}{1}
\resultdef{split/smk2_jeeppf_C_evonly}{mask_ssim}{0.334}{}{1}
\resultdef{split/smk2_jeeppf_C_evonly}{mid_lpips}{0.437}{}{1}
\resultdef{split/smk2_jeeppf_C_evonly}{mid_mask_lpips}{0.548}{}{1}
\resultdef{split/smk2_jeeppf_C_evonly}{mid_mask_psnr}{11.05}{}{1}
\resultdef{split/smk2_jeeppf_C_evonly}{mid_mask_ssim}{0.335}{}{1}
\resultdef{split/smk2_jeeppf_C_evonly}{mid_psnr}{6.36}{}{1}
\resultdef{split/smk2_jeeppf_C_evonly}{mid_ssim}{0.285}{}{1}
\resultdef{split/smk2_jeeppf_C_evonly}{n_dynamic}{67729}{}{1}
\resultdef{split/smk2_jeeppf_C_evonly}{n_static}{2458}{}{1}
\resultdef{split/smk2_jeeppf_C_evonly}{psnr}{6.36}{}{1}
\resultdef{split/smk2_jeeppf_C_evonly}{ssim}{0.285}{}{1}
\resultdef{split/smk2_jeeppf_C_evonly}{train_minutes}{1}{}{1}
\resultdef{split/smk_bird_C_evgeo}{iter_ms_p50}{15}{}{1}
\resultdef{split/smk_bird_C_evgeo}{iter_ms_p95}{23}{}{1}
\resultdef{split/smk_bird_C_evgeo}{lpips}{0.133}{}{1}
\resultdef{split/smk_bird_C_evgeo}{mask_lpips}{0.319}{}{1}
\resultdef{split/smk_bird_C_evgeo}{mask_psnr}{21.18}{}{1}
\resultdef{split/smk_bird_C_evgeo}{mask_ssim}{0.720}{}{1}
\resultdef{split/smk_bird_C_evgeo}{mid_lpips}{0.139}{}{1}
\resultdef{split/smk_bird_C_evgeo}{mid_mask_lpips}{0.335}{}{1}
\resultdef{split/smk_bird_C_evgeo}{mid_mask_psnr}{20.10}{}{1}
\resultdef{split/smk_bird_C_evgeo}{mid_mask_ssim}{0.709}{}{1}
\resultdef{split/smk_bird_C_evgeo}{mid_psnr}{26.55}{}{1}
\resultdef{split/smk_bird_C_evgeo}{mid_ssim}{0.874}{}{1}
\resultdef{split/smk_bird_C_evgeo}{n_dynamic}{60042}{}{1}
\resultdef{split/smk_bird_C_evgeo}{n_static}{6148}{}{1}
\resultdef{split/smk_bird_C_evgeo}{psnr}{27.46}{}{1}
\resultdef{split/smk_bird_C_evgeo}{ssim}{0.876}{}{1}
\resultdef{split/smk_bird_C_evgeo}{train_minutes}{1}{}{1}
\resultdef{split/smk_jeeppf_C_evonly-drop10}{iter_ms_p50}{16}{}{1}
\resultdef{split/smk_jeeppf_C_evonly-drop10}{iter_ms_p95}{26}{}{1}
\resultdef{split/smk_jeeppf_C_evonly-drop10}{lpips}{0.135}{}{1}
\resultdef{split/smk_jeeppf_C_evonly-drop10}{mask_lpips}{0.346}{}{1}
\resultdef{split/smk_jeeppf_C_evonly-drop10}{mask_psnr}{19.85}{}{1}
\resultdef{split/smk_jeeppf_C_evonly-drop10}{mask_ssim}{0.603}{}{1}
\resultdef{split/smk_jeeppf_C_evonly-drop10}{mid_lpips}{0.138}{}{1}
\resultdef{split/smk_jeeppf_C_evonly-drop10}{mid_mask_lpips}{0.350}{}{1}
\resultdef{split/smk_jeeppf_C_evonly-drop10}{mid_mask_psnr}{19.56}{}{1}
\resultdef{split/smk_jeeppf_C_evonly-drop10}{mid_mask_ssim}{0.598}{}{1}
\resultdef{split/smk_jeeppf_C_evonly-drop10}{mid_psnr}{25.37}{}{1}
\resultdef{split/smk_jeeppf_C_evonly-drop10}{mid_ssim}{0.843}{}{1}
\resultdef{split/smk_jeeppf_C_evonly-drop10}{n_dynamic}{67099}{}{1}
\resultdef{split/smk_jeeppf_C_evonly-drop10}{n_static}{4515}{}{1}
\resultdef{split/smk_jeeppf_C_evonly-drop10}{psnr}{25.59}{}{1}
\resultdef{split/smk_jeeppf_C_evonly-drop10}{ssim}{0.844}{}{1}
\resultdef{split/smk_jeeppf_C_evonly-drop10}{train_minutes}{1}{}{1}
\resultdef{split2/L_bird_C_bases-S2-ctrl}{iter_ms_p50}{117}{}{1}
\resultdef{split2/L_bird_C_bases-S2-ctrl}{iter_ms_p95}{369}{}{1}
\resultdef{split2/L_bird_C_bases-S2-ctrl}{lpips}{0.061}{}{1}
\resultdef{split2/L_bird_C_bases-S2-ctrl}{mask_lpips}{0.125}{}{1}
\resultdef{split2/L_bird_C_bases-S2-ctrl}{mask_psnr}{26.10}{}{1}
\resultdef{split2/L_bird_C_bases-S2-ctrl}{mask_ssim}{0.754}{}{1}
\resultdef{split2/L_bird_C_bases-S2-ctrl}{mid_lpips}{0.070}{}{1}
\resultdef{split2/L_bird_C_bases-S2-ctrl}{mid_mask_lpips}{0.152}{}{1}
\resultdef{split2/L_bird_C_bases-S2-ctrl}{mid_mask_psnr}{24.52}{}{1}
\resultdef{split2/L_bird_C_bases-S2-ctrl}{mid_mask_ssim}{0.731}{}{1}
\resultdef{split2/L_bird_C_bases-S2-ctrl}{mid_psnr}{31.19}{}{1}
\resultdef{split2/L_bird_C_bases-S2-ctrl}{mid_ssim}{0.892}{}{1}
\resultdef{split2/L_bird_C_bases-S2-ctrl}{n_dynamic}{43161}{}{1}
\resultdef{split2/L_bird_C_bases-S2-ctrl}{n_static}{62568}{}{1}
\resultdef{split2/L_bird_C_bases-S2-ctrl}{psnr}{32.38}{}{1}
\resultdef{split2/L_bird_C_bases-S2-ctrl}{ssim}{0.897}{}{1}
\resultdef{split2/L_bird_C_bases-S2-ctrl}{train_minutes}{79}{}{1}
\resultdef{split2/L_jeep_posefix_C_bases-S2-ctrl}{iter_ms_p50}{85}{}{1}
\resultdef{split2/L_jeep_posefix_C_bases-S2-ctrl}{iter_ms_p95}{314}{}{1}
\resultdef{split2/L_jeep_posefix_C_bases-S2-ctrl}{lpips}{0.057}{}{1}
\resultdef{split2/L_jeep_posefix_C_bases-S2-ctrl}{mask_lpips}{0.130}{}{1}
\resultdef{split2/L_jeep_posefix_C_bases-S2-ctrl}{mask_psnr}{25.38}{}{1}
\resultdef{split2/L_jeep_posefix_C_bases-S2-ctrl}{mask_ssim}{0.730}{}{1}
\resultdef{split2/L_jeep_posefix_C_bases-S2-ctrl}{mid_lpips}{0.062}{}{1}
\resultdef{split2/L_jeep_posefix_C_bases-S2-ctrl}{mid_mask_lpips}{0.143}{}{1}
\resultdef{split2/L_jeep_posefix_C_bases-S2-ctrl}{mid_mask_psnr}{24.74}{}{1}
\resultdef{split2/L_jeep_posefix_C_bases-S2-ctrl}{mid_mask_ssim}{0.706}{}{1}
\resultdef{split2/L_jeep_posefix_C_bases-S2-ctrl}{mid_psnr}{29.81}{}{1}
\resultdef{split2/L_jeep_posefix_C_bases-S2-ctrl}{mid_ssim}{0.874}{}{1}
\resultdef{split2/L_jeep_posefix_C_bases-S2-ctrl}{n_dynamic}{27856}{}{1}
\resultdef{split2/L_jeep_posefix_C_bases-S2-ctrl}{n_static}{64819}{}{1}
\resultdef{split2/L_jeep_posefix_C_bases-S2-ctrl}{psnr}{30.49}{}{1}
\resultdef{split2/L_jeep_posefix_C_bases-S2-ctrl}{ssim}{0.880}{}{1}
\resultdef{split2/L_jeep_posefix_C_bases-S2-ctrl}{train_minutes}{54}{}{1}
\resultdef{split2/L_jeep_posefix_C_bases-S2-floor50B}{iter_ms_p50}{96}{}{1}
\resultdef{split2/L_jeep_posefix_C_bases-S2-floor50B}{iter_ms_p95}{558}{}{1}
\resultdef{split2/L_jeep_posefix_C_bases-S2-floor50B}{lpips}{0.058}{}{1}
\resultdef{split2/L_jeep_posefix_C_bases-S2-floor50B}{mask_lpips}{0.135}{}{1}
\resultdef{split2/L_jeep_posefix_C_bases-S2-floor50B}{mask_psnr}{25.46}{}{1}
\resultdef{split2/L_jeep_posefix_C_bases-S2-floor50B}{mask_ssim}{0.735}{}{1}
\resultdef{split2/L_jeep_posefix_C_bases-S2-floor50B}{mid_lpips}{0.062}{}{1}
\resultdef{split2/L_jeep_posefix_C_bases-S2-floor50B}{mid_mask_lpips}{0.147}{}{1}
\resultdef{split2/L_jeep_posefix_C_bases-S2-floor50B}{mid_mask_psnr}{24.83}{}{1}
\resultdef{split2/L_jeep_posefix_C_bases-S2-floor50B}{mid_mask_ssim}{0.715}{}{1}
\resultdef{split2/L_jeep_posefix_C_bases-S2-floor50B}{mid_psnr}{29.90}{}{1}
\resultdef{split2/L_jeep_posefix_C_bases-S2-floor50B}{mid_ssim}{0.875}{}{1}
\resultdef{split2/L_jeep_posefix_C_bases-S2-floor50B}{n_dynamic}{20432}{}{1}
\resultdef{split2/L_jeep_posefix_C_bases-S2-floor50B}{n_static}{83441}{}{1}
\resultdef{split2/L_jeep_posefix_C_bases-S2-floor50B}{psnr}{30.58}{}{1}
\resultdef{split2/L_jeep_posefix_C_bases-S2-floor50B}{ssim}{0.881}{}{1}
\resultdef{split2/L_jeep_posefix_C_bases-S2-floor50B}{train_minutes}{88}{}{1}
\resultdef{split2/L_jeep_posefix_C_bases-S2-gateU}{iter_ms_p50}{274}{}{1}
\resultdef{split2/L_jeep_posefix_C_bases-S2-gateU}{iter_ms_p95}{524}{}{1}
\resultdef{split2/L_jeep_posefix_C_bases-S2-gateU}{lpips}{0.056}{}{1}
\resultdef{split2/L_jeep_posefix_C_bases-S2-gateU}{mask_lpips}{0.130}{}{1}
\resultdef{split2/L_jeep_posefix_C_bases-S2-gateU}{mask_psnr}{25.38}{}{1}
\resultdef{split2/L_jeep_posefix_C_bases-S2-gateU}{mask_ssim}{0.731}{}{1}
\resultdef{split2/L_jeep_posefix_C_bases-S2-gateU}{mid_lpips}{0.061}{}{1}
\resultdef{split2/L_jeep_posefix_C_bases-S2-gateU}{mid_mask_lpips}{0.142}{}{1}
\resultdef{split2/L_jeep_posefix_C_bases-S2-gateU}{mid_mask_psnr}{24.66}{}{1}
\resultdef{split2/L_jeep_posefix_C_bases-S2-gateU}{mid_mask_ssim}{0.706}{}{1}
\resultdef{split2/L_jeep_posefix_C_bases-S2-gateU}{mid_psnr}{29.75}{}{1}
\resultdef{split2/L_jeep_posefix_C_bases-S2-gateU}{mid_ssim}{0.873}{}{1}
\resultdef{split2/L_jeep_posefix_C_bases-S2-gateU}{n_dynamic}{28694}{}{1}
\resultdef{split2/L_jeep_posefix_C_bases-S2-gateU}{n_static}{59284}{}{1}
\resultdef{split2/L_jeep_posefix_C_bases-S2-gateU}{psnr}{30.50}{}{1}
\resultdef{split2/L_jeep_posefix_C_bases-S2-gateU}{ssim}{0.880}{}{1}
\resultdef{split2/L_jeep_posefix_C_bases-S2-gateU}{train_minutes}{124}{}{1}
\resultdef{split2/L_jeep_posefix_C_bases-S2-nobuf}{iter_ms_p50}{285}{}{1}
\resultdef{split2/L_jeep_posefix_C_bases-S2-nobuf}{iter_ms_p95}{585}{}{1}
\resultdef{split2/L_jeep_posefix_C_bases-S2-nobuf}{lpips}{0.057}{}{1}
\resultdef{split2/L_jeep_posefix_C_bases-S2-nobuf}{mask_lpips}{0.129}{}{1}
\resultdef{split2/L_jeep_posefix_C_bases-S2-nobuf}{mask_psnr}{25.49}{}{1}
\resultdef{split2/L_jeep_posefix_C_bases-S2-nobuf}{mask_ssim}{0.737}{}{1}
\resultdef{split2/L_jeep_posefix_C_bases-S2-nobuf}{mid_lpips}{0.062}{}{1}
\resultdef{split2/L_jeep_posefix_C_bases-S2-nobuf}{mid_mask_lpips}{0.139}{}{1}
\resultdef{split2/L_jeep_posefix_C_bases-S2-nobuf}{mid_mask_psnr}{24.84}{}{1}
\resultdef{split2/L_jeep_posefix_C_bases-S2-nobuf}{mid_mask_ssim}{0.718}{}{1}
\resultdef{split2/L_jeep_posefix_C_bases-S2-nobuf}{mid_psnr}{29.96}{}{1}
\resultdef{split2/L_jeep_posefix_C_bases-S2-nobuf}{mid_ssim}{0.875}{}{1}
\resultdef{split2/L_jeep_posefix_C_bases-S2-nobuf}{n_dynamic}{16271}{}{1}
\resultdef{split2/L_jeep_posefix_C_bases-S2-nobuf}{n_static}{87344}{}{1}
\resultdef{split2/L_jeep_posefix_C_bases-S2-nobuf}{psnr}{30.63}{}{1}
\resultdef{split2/L_jeep_posefix_C_bases-S2-nobuf}{ssim}{0.881}{}{1}
\resultdef{split2/L_jeep_posefix_C_bases-S2-nobuf}{train_minutes}{128}{}{1}
\resultdef{split2/bird_C_bases-S2-early}{iter_ms_p50}{40}{}{1}
\resultdef{split2/bird_C_bases-S2-early}{iter_ms_p95}{62}{}{1}
\resultdef{split2/bird_C_bases-S2-early}{lpips}{0.064}{}{1}
\resultdef{split2/bird_C_bases-S2-early}{mask_lpips}{0.133}{}{1}
\resultdef{split2/bird_C_bases-S2-early}{mask_psnr}{26.07}{}{1}
\resultdef{split2/bird_C_bases-S2-early}{mask_ssim}{0.755}{}{1}
\resultdef{split2/bird_C_bases-S2-early}{mid_lpips}{0.072}{}{1}
\resultdef{split2/bird_C_bases-S2-early}{mid_mask_lpips}{0.158}{}{1}
\resultdef{split2/bird_C_bases-S2-early}{mid_mask_psnr}{24.60}{}{1}
\resultdef{split2/bird_C_bases-S2-early}{mid_mask_ssim}{0.734}{}{1}
\resultdef{split2/bird_C_bases-S2-early}{mid_psnr}{31.03}{}{1}
\resultdef{split2/bird_C_bases-S2-early}{mid_ssim}{0.891}{}{1}
\resultdef{split2/bird_C_bases-S2-early}{n_dynamic}{26956}{}{1}
\resultdef{split2/bird_C_bases-S2-early}{n_static}{70546}{}{1}
\resultdef{split2/bird_C_bases-S2-early}{psnr}{32.16}{}{1}
\resultdef{split2/bird_C_bases-S2-early}{ssim}{0.896}{}{1}
\resultdef{split2/bird_C_bases-S2-early}{tides_auc_g2s}{0.615}{}{1}
\resultdef{split2/bird_C_bases-S2-early}{tides_auc_s2g}{0.933}{}{1}
\resultdef{split2/bird_C_bases-S2-early}{tides_f1}{0.670}{}{1}
\resultdef{split2/bird_C_bases-S2-early}{tides_f1_off}{0.649}{}{1}
\resultdef{split2/bird_C_bases-S2-early}{tides_f1_on}{0.691}{}{1}
\resultdef{split2/bird_C_bases-S2-early}{tides_lnn}{0.304}{}{1}
\resultdef{split2/bird_C_bases-S2-early}{tides_ratio}{0.51}{}{1}
\resultdef{split2/bird_C_bases-S2-early}{train_minutes}{20}{}{1}
\resultdef{split2/bird_C_bases-S2-evsplit}{iter_ms_p50}{70}{}{1}
\resultdef{split2/bird_C_bases-S2-evsplit}{iter_ms_p95}{103}{}{1}
\resultdef{split2/bird_C_bases-S2-evsplit}{lpips}{0.075}{}{1}
\resultdef{split2/bird_C_bases-S2-evsplit}{mask_lpips}{0.174}{}{1}
\resultdef{split2/bird_C_bases-S2-evsplit}{mask_psnr}{24.10}{}{1}
\resultdef{split2/bird_C_bases-S2-evsplit}{mask_ssim}{0.724}{}{1}
\resultdef{split2/bird_C_bases-S2-evsplit}{mid_lpips}{0.084}{}{1}
\resultdef{split2/bird_C_bases-S2-evsplit}{mid_mask_lpips}{0.202}{}{1}
\resultdef{split2/bird_C_bases-S2-evsplit}{mid_mask_psnr}{22.97}{}{1}
\resultdef{split2/bird_C_bases-S2-evsplit}{mid_mask_ssim}{0.712}{}{1}
\resultdef{split2/bird_C_bases-S2-evsplit}{mid_psnr}{30.36}{}{1}
\resultdef{split2/bird_C_bases-S2-evsplit}{mid_ssim}{0.890}{}{1}
\resultdef{split2/bird_C_bases-S2-evsplit}{n_dynamic}{20418}{}{1}
\resultdef{split2/bird_C_bases-S2-evsplit}{n_static}{113605}{}{1}
\resultdef{split2/bird_C_bases-S2-evsplit}{psnr}{31.24}{}{1}
\resultdef{split2/bird_C_bases-S2-evsplit}{ssim}{0.893}{}{1}
\resultdef{split2/bird_C_bases-S2-evsplit}{tides_auc_g2s}{0.568}{}{1}
\resultdef{split2/bird_C_bases-S2-evsplit}{tides_auc_s2g}{0.906}{}{1}
\resultdef{split2/bird_C_bases-S2-evsplit}{tides_f1}{0.628}{}{1}
\resultdef{split2/bird_C_bases-S2-evsplit}{tides_f1_off}{0.607}{}{1}
\resultdef{split2/bird_C_bases-S2-evsplit}{tides_f1_on}{0.649}{}{1}
\resultdef{split2/bird_C_bases-S2-evsplit}{tides_lnn}{0.343}{}{1}
\resultdef{split2/bird_C_bases-S2-evsplit}{tides_ratio}{0.49}{}{1}
\resultdef{split2/bird_C_bases-S2-evsplit}{train_minutes}{33}{}{1}
\resultdef{split2/bird_C_bases-S2-evsplit20}{iter_ms_p50}{73}{}{1}
\resultdef{split2/bird_C_bases-S2-evsplit20}{iter_ms_p95}{106}{}{1}
\resultdef{split2/bird_C_bases-S2-evsplit20}{lpips}{0.068}{}{1}
\resultdef{split2/bird_C_bases-S2-evsplit20}{mask_lpips}{0.153}{}{1}
\resultdef{split2/bird_C_bases-S2-evsplit20}{mask_psnr}{25.03}{}{1}
\resultdef{split2/bird_C_bases-S2-evsplit20}{mask_ssim}{0.738}{}{1}
\resultdef{split2/bird_C_bases-S2-evsplit20}{mid_lpips}{0.077}{}{1}
\resultdef{split2/bird_C_bases-S2-evsplit20}{mid_mask_lpips}{0.177}{}{1}
\resultdef{split2/bird_C_bases-S2-evsplit20}{mid_mask_psnr}{23.89}{}{1}
\resultdef{split2/bird_C_bases-S2-evsplit20}{mid_mask_ssim}{0.723}{}{1}
\resultdef{split2/bird_C_bases-S2-evsplit20}{mid_psnr}{30.89}{}{1}
\resultdef{split2/bird_C_bases-S2-evsplit20}{mid_ssim}{0.892}{}{1}
\resultdef{split2/bird_C_bases-S2-evsplit20}{n_dynamic}{79538}{}{1}
\resultdef{split2/bird_C_bases-S2-evsplit20}{n_static}{79805}{}{1}
\resultdef{split2/bird_C_bases-S2-evsplit20}{psnr}{31.84}{}{1}
\resultdef{split2/bird_C_bases-S2-evsplit20}{ssim}{0.896}{}{1}
\resultdef{split2/bird_C_bases-S2-evsplit20}{tides_auc_g2s}{0.605}{}{1}
\resultdef{split2/bird_C_bases-S2-evsplit20}{tides_auc_s2g}{0.919}{}{1}
\resultdef{split2/bird_C_bases-S2-evsplit20}{tides_f1}{0.655}{}{1}
\resultdef{split2/bird_C_bases-S2-evsplit20}{tides_f1_off}{0.634}{}{1}
\resultdef{split2/bird_C_bases-S2-evsplit20}{tides_f1_on}{0.676}{}{1}
\resultdef{split2/bird_C_bases-S2-evsplit20}{tides_lnn}{0.317}{}{1}
\resultdef{split2/bird_C_bases-S2-evsplit20}{tides_ratio}{0.51}{}{1}
\resultdef{split2/bird_C_bases-S2-evsplit20}{train_minutes}{34}{}{1}
\resultdef{split2/bird_C_bases-S2-floor100B}{iter_ms_p50}{73}{}{1}
\resultdef{split2/bird_C_bases-S2-floor100B}{iter_ms_p95}{106}{}{1}
\resultdef{split2/bird_C_bases-S2-floor100B}{lpips}{0.065}{}{1}
\resultdef{split2/bird_C_bases-S2-floor100B}{mask_lpips}{0.138}{}{1}
\resultdef{split2/bird_C_bases-S2-floor100B}{mask_psnr}{25.68}{}{1}
\resultdef{split2/bird_C_bases-S2-floor100B}{mask_ssim}{0.748}{}{1}
\resultdef{split2/bird_C_bases-S2-floor100B}{mid_lpips}{0.074}{}{1}
\resultdef{split2/bird_C_bases-S2-floor100B}{mid_mask_lpips}{0.162}{}{1}
\resultdef{split2/bird_C_bases-S2-floor100B}{mid_mask_psnr}{24.34}{}{1}
\resultdef{split2/bird_C_bases-S2-floor100B}{mid_mask_ssim}{0.729}{}{1}
\resultdef{split2/bird_C_bases-S2-floor100B}{mid_psnr}{31.08}{}{1}
\resultdef{split2/bird_C_bases-S2-floor100B}{mid_ssim}{0.892}{}{1}
\resultdef{split2/bird_C_bases-S2-floor100B}{n_dynamic}{29386}{}{1}
\resultdef{split2/bird_C_bases-S2-floor100B}{n_static}{102202}{}{1}
\resultdef{split2/bird_C_bases-S2-floor100B}{psnr}{32.15}{}{1}
\resultdef{split2/bird_C_bases-S2-floor100B}{ssim}{0.896}{}{1}
\resultdef{split2/bird_C_bases-S2-floor100B}{tides_auc_g2s}{0.602}{}{1}
\resultdef{split2/bird_C_bases-S2-floor100B}{tides_auc_s2g}{0.928}{}{1}
\resultdef{split2/bird_C_bases-S2-floor100B}{tides_f1}{0.658}{}{1}
\resultdef{split2/bird_C_bases-S2-floor100B}{tides_f1_off}{0.635}{}{1}
\resultdef{split2/bird_C_bases-S2-floor100B}{tides_f1_on}{0.680}{}{1}
\resultdef{split2/bird_C_bases-S2-floor100B}{tides_lnn}{0.314}{}{1}
\resultdef{split2/bird_C_bases-S2-floor100B}{tides_ratio}{0.50}{}{1}
\resultdef{split2/bird_C_bases-S2-floor100B}{train_minutes}{35}{}{1}
\resultdef{split2/bird_C_bases-S2-floor50B}{iter_ms_p50}{72}{}{1}
\resultdef{split2/bird_C_bases-S2-floor50B}{iter_ms_p95}{105}{}{1}
\resultdef{split2/bird_C_bases-S2-floor50B}{lpips}{0.064}{}{1}
\resultdef{split2/bird_C_bases-S2-floor50B}{mask_lpips}{0.132}{}{1}
\resultdef{split2/bird_C_bases-S2-floor50B}{mask_psnr}{25.91}{}{1}
\resultdef{split2/bird_C_bases-S2-floor50B}{mask_ssim}{0.755}{}{1}
\resultdef{split2/bird_C_bases-S2-floor50B}{mid_lpips}{0.072}{}{1}
\resultdef{split2/bird_C_bases-S2-floor50B}{mid_mask_lpips}{0.155}{}{1}
\resultdef{split2/bird_C_bases-S2-floor50B}{mid_mask_psnr}{24.48}{}{1}
\resultdef{split2/bird_C_bases-S2-floor50B}{mid_mask_ssim}{0.733}{}{1}
\resultdef{split2/bird_C_bases-S2-floor50B}{mid_psnr}{31.18}{}{1}
\resultdef{split2/bird_C_bases-S2-floor50B}{mid_ssim}{0.894}{}{1}
\resultdef{split2/bird_C_bases-S2-floor50B}{n_dynamic}{36092}{}{1}
\resultdef{split2/bird_C_bases-S2-floor50B}{n_static}{86137}{}{1}
\resultdef{split2/bird_C_bases-S2-floor50B}{psnr}{32.22}{}{1}
\resultdef{split2/bird_C_bases-S2-floor50B}{ssim}{0.898}{}{1}
\resultdef{split2/bird_C_bases-S2-floor50B}{tides_auc_g2s}{0.606}{}{1}
\resultdef{split2/bird_C_bases-S2-floor50B}{tides_auc_s2g}{0.931}{}{1}
\resultdef{split2/bird_C_bases-S2-floor50B}{tides_f1}{0.662}{}{1}
\resultdef{split2/bird_C_bases-S2-floor50B}{tides_f1_off}{0.641}{}{1}
\resultdef{split2/bird_C_bases-S2-floor50B}{tides_f1_on}{0.683}{}{1}
\resultdef{split2/bird_C_bases-S2-floor50B}{tides_lnn}{0.310}{}{1}
\resultdef{split2/bird_C_bases-S2-floor50B}{tides_ratio}{0.50}{}{1}
\resultdef{split2/bird_C_bases-S2-floor50B}{train_minutes}{34}{}{1}
\resultdef{split2/bird_C_bases-S2-floor50S}{iter_ms_p50}{73}{}{1}
\resultdef{split2/bird_C_bases-S2-floor50S}{iter_ms_p95}{107}{}{1}
\resultdef{split2/bird_C_bases-S2-floor50S}{lpips}{0.063}{}{1}
\resultdef{split2/bird_C_bases-S2-floor50S}{mask_lpips}{0.131}{}{1}
\resultdef{split2/bird_C_bases-S2-floor50S}{mask_psnr}{25.92}{}{1}
\resultdef{split2/bird_C_bases-S2-floor50S}{mask_ssim}{0.754}{}{1}
\resultdef{split2/bird_C_bases-S2-floor50S}{mid_lpips}{0.070}{}{1}
\resultdef{split2/bird_C_bases-S2-floor50S}{mid_mask_lpips}{0.154}{}{1}
\resultdef{split2/bird_C_bases-S2-floor50S}{mid_mask_psnr}{24.43}{}{1}
\resultdef{split2/bird_C_bases-S2-floor50S}{mid_mask_ssim}{0.732}{}{1}
\resultdef{split2/bird_C_bases-S2-floor50S}{mid_psnr}{31.22}{}{1}
\resultdef{split2/bird_C_bases-S2-floor50S}{mid_ssim}{0.894}{}{1}
\resultdef{split2/bird_C_bases-S2-floor50S}{n_dynamic}{33633}{}{1}
\resultdef{split2/bird_C_bases-S2-floor50S}{n_static}{73365}{}{1}
\resultdef{split2/bird_C_bases-S2-floor50S}{psnr}{32.33}{}{1}
\resultdef{split2/bird_C_bases-S2-floor50S}{ssim}{0.898}{}{1}
\resultdef{split2/bird_C_bases-S2-floor50S}{tides_auc_g2s}{0.608}{}{1}
\resultdef{split2/bird_C_bases-S2-floor50S}{tides_auc_s2g}{0.933}{}{1}
\resultdef{split2/bird_C_bases-S2-floor50S}{tides_f1}{0.664}{}{1}
\resultdef{split2/bird_C_bases-S2-floor50S}{tides_f1_off}{0.642}{}{1}
\resultdef{split2/bird_C_bases-S2-floor50S}{tides_f1_on}{0.686}{}{1}
\resultdef{split2/bird_C_bases-S2-floor50S}{tides_lnn}{0.307}{}{1}
\resultdef{split2/bird_C_bases-S2-floor50S}{tides_ratio}{0.50}{}{1}
\resultdef{split2/bird_C_bases-S2-floor50S}{train_minutes}{35}{}{1}
\resultdef{split2/bird_C_bases-S2-gate}{iter_ms_p50}{115}{}{1}
\resultdef{split2/bird_C_bases-S2-gate}{iter_ms_p95}{162}{}{1}
\resultdef{split2/bird_C_bases-S2-gate}{lpips}{0.069}{}{1}
\resultdef{split2/bird_C_bases-S2-gate}{mask_lpips}{0.155}{}{1}
\resultdef{split2/bird_C_bases-S2-gate}{mask_psnr}{24.81}{}{1}
\resultdef{split2/bird_C_bases-S2-gate}{mask_ssim}{0.735}{}{1}
\resultdef{split2/bird_C_bases-S2-gate}{mid_lpips}{0.078}{}{1}
\resultdef{split2/bird_C_bases-S2-gate}{mid_mask_lpips}{0.179}{}{1}
\resultdef{split2/bird_C_bases-S2-gate}{mid_mask_psnr}{23.73}{}{1}
\resultdef{split2/bird_C_bases-S2-gate}{mid_mask_ssim}{0.720}{}{1}
\resultdef{split2/bird_C_bases-S2-gate}{mid_psnr}{30.80}{}{1}
\resultdef{split2/bird_C_bases-S2-gate}{mid_ssim}{0.890}{}{1}
\resultdef{split2/bird_C_bases-S2-gate}{n_dynamic}{46019}{}{1}
\resultdef{split2/bird_C_bases-S2-gate}{n_static}{106290}{}{1}
\resultdef{split2/bird_C_bases-S2-gate}{psnr}{31.69}{}{1}
\resultdef{split2/bird_C_bases-S2-gate}{ssim}{0.894}{}{1}
\resultdef{split2/bird_C_bases-S2-gate}{tides_auc_g2s}{0.596}{}{1}
\resultdef{split2/bird_C_bases-S2-gate}{tides_auc_s2g}{0.923}{}{1}
\resultdef{split2/bird_C_bases-S2-gate}{tides_f1}{0.651}{}{1}
\resultdef{split2/bird_C_bases-S2-gate}{tides_f1_off}{0.629}{}{1}
\resultdef{split2/bird_C_bases-S2-gate}{tides_f1_on}{0.672}{}{1}
\resultdef{split2/bird_C_bases-S2-gate}{tides_lnn}{0.320}{}{1}
\resultdef{split2/bird_C_bases-S2-gate}{tides_ratio}{0.50}{}{1}
\resultdef{split2/bird_C_bases-S2-gate}{train_minutes}{55}{}{1}
\resultdef{split2/bird_C_bases-S2-gateU}{iter_ms_p50}{74}{}{1}
\resultdef{split2/bird_C_bases-S2-gateU}{iter_ms_p95}{107}{}{1}
\resultdef{split2/bird_C_bases-S2-gateU}{lpips}{0.062}{}{1}
\resultdef{split2/bird_C_bases-S2-gateU}{mask_lpips}{0.132}{}{1}
\resultdef{split2/bird_C_bases-S2-gateU}{mask_psnr}{25.87}{}{1}
\resultdef{split2/bird_C_bases-S2-gateU}{mask_ssim}{0.752}{}{1}
\resultdef{split2/bird_C_bases-S2-gateU}{mid_lpips}{0.070}{}{1}
\resultdef{split2/bird_C_bases-S2-gateU}{mid_mask_lpips}{0.155}{}{1}
\resultdef{split2/bird_C_bases-S2-gateU}{mid_mask_psnr}{24.47}{}{1}
\resultdef{split2/bird_C_bases-S2-gateU}{mid_mask_ssim}{0.730}{}{1}
\resultdef{split2/bird_C_bases-S2-gateU}{mid_psnr}{31.19}{}{1}
\resultdef{split2/bird_C_bases-S2-gateU}{mid_ssim}{0.893}{}{1}
\resultdef{split2/bird_C_bases-S2-gateU}{n_dynamic}{43496}{}{1}
\resultdef{split2/bird_C_bases-S2-gateU}{n_static}{83848}{}{1}
\resultdef{split2/bird_C_bases-S2-gateU}{psnr}{32.29}{}{1}
\resultdef{split2/bird_C_bases-S2-gateU}{ssim}{0.897}{}{1}
\resultdef{split2/bird_C_bases-S2-gateU}{tides_auc_g2s}{0.615}{}{1}
\resultdef{split2/bird_C_bases-S2-gateU}{tides_auc_s2g}{0.934}{}{1}
\resultdef{split2/bird_C_bases-S2-gateU}{tides_f1}{0.670}{}{1}
\resultdef{split2/bird_C_bases-S2-gateU}{tides_f1_off}{0.648}{}{1}
\resultdef{split2/bird_C_bases-S2-gateU}{tides_f1_on}{0.691}{}{1}
\resultdef{split2/bird_C_bases-S2-gateU}{tides_lnn}{0.304}{}{1}
\resultdef{split2/bird_C_bases-S2-gateU}{tides_ratio}{0.50}{}{1}
\resultdef{split2/bird_C_bases-S2-gateU}{train_minutes}{35}{}{1}
\resultdef{split2/bird_C_bases-S2-gateU0}{iter_ms_p50}{74}{}{1}
\resultdef{split2/bird_C_bases-S2-gateU0}{iter_ms_p95}{107}{}{1}
\resultdef{split2/bird_C_bases-S2-gateU0}{lpips}{0.062}{}{1}
\resultdef{split2/bird_C_bases-S2-gateU0}{mask_lpips}{0.128}{}{1}
\resultdef{split2/bird_C_bases-S2-gateU0}{mask_psnr}{26.09}{}{1}
\resultdef{split2/bird_C_bases-S2-gateU0}{mask_ssim}{0.754}{}{1}
\resultdef{split2/bird_C_bases-S2-gateU0}{mid_lpips}{0.070}{}{1}
\resultdef{split2/bird_C_bases-S2-gateU0}{mid_mask_lpips}{0.154}{}{1}
\resultdef{split2/bird_C_bases-S2-gateU0}{mid_mask_psnr}{24.55}{}{1}
\resultdef{split2/bird_C_bases-S2-gateU0}{mid_mask_ssim}{0.732}{}{1}
\resultdef{split2/bird_C_bases-S2-gateU0}{mid_psnr}{31.28}{}{1}
\resultdef{split2/bird_C_bases-S2-gateU0}{mid_ssim}{0.893}{}{1}
\resultdef{split2/bird_C_bases-S2-gateU0}{n_dynamic}{46866}{}{1}
\resultdef{split2/bird_C_bases-S2-gateU0}{n_static}{54376}{}{1}
\resultdef{split2/bird_C_bases-S2-gateU0}{psnr}{32.41}{}{1}
\resultdef{split2/bird_C_bases-S2-gateU0}{ssim}{0.897}{}{1}
\resultdef{split2/bird_C_bases-S2-gateU0}{tides_auc_g2s}{0.614}{}{1}
\resultdef{split2/bird_C_bases-S2-gateU0}{tides_auc_s2g}{0.934}{}{1}
\resultdef{split2/bird_C_bases-S2-gateU0}{tides_f1}{0.670}{}{1}
\resultdef{split2/bird_C_bases-S2-gateU0}{tides_f1_off}{0.648}{}{1}
\resultdef{split2/bird_C_bases-S2-gateU0}{tides_f1_on}{0.692}{}{1}
\resultdef{split2/bird_C_bases-S2-gateU0}{tides_lnn}{0.304}{}{1}
\resultdef{split2/bird_C_bases-S2-gateU0}{tides_ratio}{0.50}{}{1}
\resultdef{split2/bird_C_bases-S2-gateU0}{train_minutes}{35}{}{1}
\resultdef{split2/bird_C_bases-S2-nobuf}{iter_ms_p50}{42}{}{1}
\resultdef{split2/bird_C_bases-S2-nobuf}{iter_ms_p95}{64}{}{1}
\resultdef{split2/bird_C_bases-S2-nobuf}{lpips}{0.065}{}{1}
\resultdef{split2/bird_C_bases-S2-nobuf}{mask_lpips}{0.135}{}{1}
\resultdef{split2/bird_C_bases-S2-nobuf}{mask_psnr}{25.88}{}{1}
\resultdef{split2/bird_C_bases-S2-nobuf}{mask_ssim}{0.751}{}{1}
\resultdef{split2/bird_C_bases-S2-nobuf}{mid_lpips}{0.073}{}{1}
\resultdef{split2/bird_C_bases-S2-nobuf}{mid_mask_lpips}{0.158}{}{1}
\resultdef{split2/bird_C_bases-S2-nobuf}{mid_mask_psnr}{24.43}{}{1}
\resultdef{split2/bird_C_bases-S2-nobuf}{mid_mask_ssim}{0.729}{}{1}
\resultdef{split2/bird_C_bases-S2-nobuf}{mid_psnr}{31.20}{}{1}
\resultdef{split2/bird_C_bases-S2-nobuf}{mid_ssim}{0.892}{}{1}
\resultdef{split2/bird_C_bases-S2-nobuf}{n_dynamic}{31181}{}{1}
\resultdef{split2/bird_C_bases-S2-nobuf}{n_static}{94069}{}{1}
\resultdef{split2/bird_C_bases-S2-nobuf}{psnr}{32.26}{}{1}
\resultdef{split2/bird_C_bases-S2-nobuf}{ssim}{0.897}{}{1}
\resultdef{split2/bird_C_bases-S2-nobuf}{tides_auc_g2s}{0.606}{}{1}
\resultdef{split2/bird_C_bases-S2-nobuf}{tides_auc_s2g}{0.925}{}{1}
\resultdef{split2/bird_C_bases-S2-nobuf}{tides_f1}{0.662}{}{1}
\resultdef{split2/bird_C_bases-S2-nobuf}{tides_f1_off}{0.639}{}{1}
\resultdef{split2/bird_C_bases-S2-nobuf}{tides_f1_on}{0.684}{}{1}
\resultdef{split2/bird_C_bases-S2-nobuf}{tides_lnn}{0.313}{}{1}
\resultdef{split2/bird_C_bases-S2-nobuf}{tides_ratio}{0.51}{}{1}
\resultdef{split2/bird_C_bases-S2-nobuf}{train_minutes}{20}{}{1}
\resultdef{split2/jeep_posefix_B_bases-S2-ctrl}{iter_ms_p50}{108}{4}{2}
\resultdef{split2/jeep_posefix_B_bases-S2-ctrl}{iter_ms_p95}{166}{11}{2}
\resultdef{split2/jeep_posefix_B_bases-S2-ctrl}{lpips}{0.048}{0.000}{2}
\resultdef{split2/jeep_posefix_B_bases-S2-ctrl}{mask_lpips}{0.112}{0.003}{2}
\resultdef{split2/jeep_posefix_B_bases-S2-ctrl}{mask_psnr}{27.01}{0.02}{2}
\resultdef{split2/jeep_posefix_B_bases-S2-ctrl}{mask_ssim}{0.783}{0.001}{2}
\resultdef{split2/jeep_posefix_B_bases-S2-ctrl}{mid_lpips}{0.050}{0.000}{2}
\resultdef{split2/jeep_posefix_B_bases-S2-ctrl}{mid_mask_lpips}{0.117}{0.004}{2}
\resultdef{split2/jeep_posefix_B_bases-S2-ctrl}{mid_mask_psnr}{26.70}{0.03}{2}
\resultdef{split2/jeep_posefix_B_bases-S2-ctrl}{mid_mask_ssim}{0.773}{0.001}{2}
\resultdef{split2/jeep_posefix_B_bases-S2-ctrl}{mid_psnr}{31.72}{0.04}{2}
\resultdef{split2/jeep_posefix_B_bases-S2-ctrl}{mid_ssim}{0.891}{0.001}{2}
\resultdef{split2/jeep_posefix_B_bases-S2-ctrl}{n_dynamic}{33348}{4214}{2}
\resultdef{split2/jeep_posefix_B_bases-S2-ctrl}{n_static}{44826}{4735}{2}
\resultdef{split2/jeep_posefix_B_bases-S2-ctrl}{psnr}{32.01}{0.02}{2}
\resultdef{split2/jeep_posefix_B_bases-S2-ctrl}{ssim}{0.894}{0.001}{2}
\resultdef{split2/jeep_posefix_B_bases-S2-ctrl}{tides_auc_g2s}{0.655}{}{1}
\resultdef{split2/jeep_posefix_B_bases-S2-ctrl}{tides_auc_s2g}{0.947}{}{1}
\resultdef{split2/jeep_posefix_B_bases-S2-ctrl}{tides_f1}{0.707}{}{1}
\resultdef{split2/jeep_posefix_B_bases-S2-ctrl}{tides_f1_off}{0.695}{}{1}
\resultdef{split2/jeep_posefix_B_bases-S2-ctrl}{tides_f1_on}{0.720}{}{1}
\resultdef{split2/jeep_posefix_B_bases-S2-ctrl}{tides_lnn}{0.277}{}{1}
\resultdef{split2/jeep_posefix_B_bases-S2-ctrl}{tides_ratio}{0.54}{}{1}
\resultdef{split2/jeep_posefix_B_bases-S2-ctrl}{train_minutes}{51}{2}{2}
\resultdef{split2/jeep_posefix_B_bases-S2-evsplit}{iter_ms_p50}{67}{}{1}
\resultdef{split2/jeep_posefix_B_bases-S2-evsplit}{iter_ms_p95}{98}{}{1}
\resultdef{split2/jeep_posefix_B_bases-S2-evsplit}{lpips}{0.054}{}{1}
\resultdef{split2/jeep_posefix_B_bases-S2-evsplit}{mask_lpips}{0.135}{}{1}
\resultdef{split2/jeep_posefix_B_bases-S2-evsplit}{mask_psnr}{26.02}{}{1}
\resultdef{split2/jeep_posefix_B_bases-S2-evsplit}{mask_ssim}{0.763}{}{1}
\resultdef{split2/jeep_posefix_B_bases-S2-evsplit}{mid_lpips}{0.055}{}{1}
\resultdef{split2/jeep_posefix_B_bases-S2-evsplit}{mid_mask_lpips}{0.137}{}{1}
\resultdef{split2/jeep_posefix_B_bases-S2-evsplit}{mid_mask_psnr}{25.88}{}{1}
\resultdef{split2/jeep_posefix_B_bases-S2-evsplit}{mid_mask_ssim}{0.757}{}{1}
\resultdef{split2/jeep_posefix_B_bases-S2-evsplit}{mid_psnr}{31.46}{}{1}
\resultdef{split2/jeep_posefix_B_bases-S2-evsplit}{mid_ssim}{0.891}{}{1}
\resultdef{split2/jeep_posefix_B_bases-S2-evsplit}{n_dynamic}{12759}{}{1}
\resultdef{split2/jeep_posefix_B_bases-S2-evsplit}{n_static}{77145}{}{1}
\resultdef{split2/jeep_posefix_B_bases-S2-evsplit}{psnr}{31.62}{}{1}
\resultdef{split2/jeep_posefix_B_bases-S2-evsplit}{ssim}{0.893}{}{1}
\resultdef{split2/jeep_posefix_B_bases-S2-evsplit}{tides_auc_g2s}{0.646}{}{1}
\resultdef{split2/jeep_posefix_B_bases-S2-evsplit}{tides_auc_s2g}{0.935}{}{1}
\resultdef{split2/jeep_posefix_B_bases-S2-evsplit}{tides_f1}{0.690}{}{1}
\resultdef{split2/jeep_posefix_B_bases-S2-evsplit}{tides_f1_off}{0.677}{}{1}
\resultdef{split2/jeep_posefix_B_bases-S2-evsplit}{tides_f1_on}{0.704}{}{1}
\resultdef{split2/jeep_posefix_B_bases-S2-evsplit}{tides_lnn}{0.292}{}{1}
\resultdef{split2/jeep_posefix_B_bases-S2-evsplit}{tides_ratio}{0.53}{}{1}
\resultdef{split2/jeep_posefix_B_bases-S2-evsplit}{train_minutes}{32}{}{1}
\resultdef{split2/jeep_posefix_B_bases-S2-evsplit20}{iter_ms_p50}{67}{}{1}
\resultdef{split2/jeep_posefix_B_bases-S2-evsplit20}{iter_ms_p95}{99}{}{1}
\resultdef{split2/jeep_posefix_B_bases-S2-evsplit20}{lpips}{0.048}{}{1}
\resultdef{split2/jeep_posefix_B_bases-S2-evsplit20}{mask_lpips}{0.113}{}{1}
\resultdef{split2/jeep_posefix_B_bases-S2-evsplit20}{mask_psnr}{26.93}{}{1}
\resultdef{split2/jeep_posefix_B_bases-S2-evsplit20}{mask_ssim}{0.783}{}{1}
\resultdef{split2/jeep_posefix_B_bases-S2-evsplit20}{mid_lpips}{0.050}{}{1}
\resultdef{split2/jeep_posefix_B_bases-S2-evsplit20}{mid_mask_lpips}{0.116}{}{1}
\resultdef{split2/jeep_posefix_B_bases-S2-evsplit20}{mid_mask_psnr}{26.72}{}{1}
\resultdef{split2/jeep_posefix_B_bases-S2-evsplit20}{mid_mask_ssim}{0.776}{}{1}
\resultdef{split2/jeep_posefix_B_bases-S2-evsplit20}{mid_psnr}{31.53}{}{1}
\resultdef{split2/jeep_posefix_B_bases-S2-evsplit20}{mid_ssim}{0.891}{}{1}
\resultdef{split2/jeep_posefix_B_bases-S2-evsplit20}{n_dynamic}{43527}{}{1}
\resultdef{split2/jeep_posefix_B_bases-S2-evsplit20}{n_static}{37249}{}{1}
\resultdef{split2/jeep_posefix_B_bases-S2-evsplit20}{psnr}{31.83}{}{1}
\resultdef{split2/jeep_posefix_B_bases-S2-evsplit20}{ssim}{0.894}{}{1}
\resultdef{split2/jeep_posefix_B_bases-S2-evsplit20}{tides_auc_g2s}{0.659}{}{1}
\resultdef{split2/jeep_posefix_B_bases-S2-evsplit20}{tides_auc_s2g}{0.950}{}{1}
\resultdef{split2/jeep_posefix_B_bases-S2-evsplit20}{tides_f1}{0.712}{}{1}
\resultdef{split2/jeep_posefix_B_bases-S2-evsplit20}{tides_f1_off}{0.699}{}{1}
\resultdef{split2/jeep_posefix_B_bases-S2-evsplit20}{tides_f1_on}{0.724}{}{1}
\resultdef{split2/jeep_posefix_B_bases-S2-evsplit20}{tides_lnn}{0.273}{}{1}
\resultdef{split2/jeep_posefix_B_bases-S2-evsplit20}{tides_ratio}{0.53}{}{1}
\resultdef{split2/jeep_posefix_B_bases-S2-evsplit20}{train_minutes}{32}{}{1}
\resultdef{split2/jeep_posefix_B_bases-S2-floor100B}{iter_ms_p50}{114}{}{1}
\resultdef{split2/jeep_posefix_B_bases-S2-floor100B}{iter_ms_p95}{167}{}{1}
\resultdef{split2/jeep_posefix_B_bases-S2-floor100B}{lpips}{0.049}{}{1}
\resultdef{split2/jeep_posefix_B_bases-S2-floor100B}{mask_lpips}{0.119}{}{1}
\resultdef{split2/jeep_posefix_B_bases-S2-floor100B}{mask_psnr}{26.92}{}{1}
\resultdef{split2/jeep_posefix_B_bases-S2-floor100B}{mask_ssim}{0.783}{}{1}
\resultdef{split2/jeep_posefix_B_bases-S2-floor100B}{mid_lpips}{0.051}{}{1}
\resultdef{split2/jeep_posefix_B_bases-S2-floor100B}{mid_mask_lpips}{0.123}{}{1}
\resultdef{split2/jeep_posefix_B_bases-S2-floor100B}{mid_mask_psnr}{26.68}{}{1}
\resultdef{split2/jeep_posefix_B_bases-S2-floor100B}{mid_mask_ssim}{0.775}{}{1}
\resultdef{split2/jeep_posefix_B_bases-S2-floor100B}{mid_psnr}{31.86}{}{1}
\resultdef{split2/jeep_posefix_B_bases-S2-floor100B}{mid_ssim}{0.894}{}{1}
\resultdef{split2/jeep_posefix_B_bases-S2-floor100B}{n_dynamic}{15997}{}{1}
\resultdef{split2/jeep_posefix_B_bases-S2-floor100B}{n_static}{79547}{}{1}
\resultdef{split2/jeep_posefix_B_bases-S2-floor100B}{psnr}{32.10}{}{1}
\resultdef{split2/jeep_posefix_B_bases-S2-floor100B}{ssim}{0.896}{}{1}
\resultdef{split2/jeep_posefix_B_bases-S2-floor100B}{tides_auc_g2s}{0.654}{}{1}
\resultdef{split2/jeep_posefix_B_bases-S2-floor100B}{tides_auc_s2g}{0.943}{}{1}
\resultdef{split2/jeep_posefix_B_bases-S2-floor100B}{tides_f1}{0.701}{}{1}
\resultdef{split2/jeep_posefix_B_bases-S2-floor100B}{tides_f1_off}{0.688}{}{1}
\resultdef{split2/jeep_posefix_B_bases-S2-floor100B}{tides_f1_on}{0.714}{}{1}
\resultdef{split2/jeep_posefix_B_bases-S2-floor100B}{tides_lnn}{0.283}{}{1}
\resultdef{split2/jeep_posefix_B_bases-S2-floor100B}{tides_ratio}{0.54}{}{1}
\resultdef{split2/jeep_posefix_B_bases-S2-floor100B}{train_minutes}{54}{}{1}
\resultdef{split2/jeep_posefix_B_bases-S2-floor50B}{iter_ms_p50}{109}{}{1}
\resultdef{split2/jeep_posefix_B_bases-S2-floor50B}{iter_ms_p95}{154}{}{1}
\resultdef{split2/jeep_posefix_B_bases-S2-floor50B}{lpips}{0.049}{}{1}
\resultdef{split2/jeep_posefix_B_bases-S2-floor50B}{mask_lpips}{0.115}{}{1}
\resultdef{split2/jeep_posefix_B_bases-S2-floor50B}{mask_psnr}{26.99}{}{1}
\resultdef{split2/jeep_posefix_B_bases-S2-floor50B}{mask_ssim}{0.784}{}{1}
\resultdef{split2/jeep_posefix_B_bases-S2-floor50B}{mid_lpips}{0.050}{}{1}
\resultdef{split2/jeep_posefix_B_bases-S2-floor50B}{mid_mask_lpips}{0.119}{}{1}
\resultdef{split2/jeep_posefix_B_bases-S2-floor50B}{mid_mask_psnr}{26.74}{}{1}
\resultdef{split2/jeep_posefix_B_bases-S2-floor50B}{mid_mask_ssim}{0.775}{}{1}
\resultdef{split2/jeep_posefix_B_bases-S2-floor50B}{mid_psnr}{31.86}{}{1}
\resultdef{split2/jeep_posefix_B_bases-S2-floor50B}{mid_ssim}{0.894}{}{1}
\resultdef{split2/jeep_posefix_B_bases-S2-floor50B}{n_dynamic}{18366}{}{1}
\resultdef{split2/jeep_posefix_B_bases-S2-floor50B}{n_static}{70550}{}{1}
\resultdef{split2/jeep_posefix_B_bases-S2-floor50B}{psnr}{32.10}{}{1}
\resultdef{split2/jeep_posefix_B_bases-S2-floor50B}{ssim}{0.896}{}{1}
\resultdef{split2/jeep_posefix_B_bases-S2-floor50B}{tides_auc_g2s}{0.656}{}{1}
\resultdef{split2/jeep_posefix_B_bases-S2-floor50B}{tides_auc_s2g}{0.941}{}{1}
\resultdef{split2/jeep_posefix_B_bases-S2-floor50B}{tides_f1}{0.702}{}{1}
\resultdef{split2/jeep_posefix_B_bases-S2-floor50B}{tides_f1_off}{0.689}{}{1}
\resultdef{split2/jeep_posefix_B_bases-S2-floor50B}{tides_f1_on}{0.716}{}{1}
\resultdef{split2/jeep_posefix_B_bases-S2-floor50B}{tides_lnn}{0.282}{}{1}
\resultdef{split2/jeep_posefix_B_bases-S2-floor50B}{tides_ratio}{0.54}{}{1}
\resultdef{split2/jeep_posefix_B_bases-S2-floor50B}{train_minutes}{51}{}{1}
\resultdef{split2/jeep_posefix_B_bases-S2-floor50S}{iter_ms_p50}{109}{}{1}
\resultdef{split2/jeep_posefix_B_bases-S2-floor50S}{iter_ms_p95}{154}{}{1}
\resultdef{split2/jeep_posefix_B_bases-S2-floor50S}{lpips}{0.049}{}{1}
\resultdef{split2/jeep_posefix_B_bases-S2-floor50S}{mask_lpips}{0.116}{}{1}
\resultdef{split2/jeep_posefix_B_bases-S2-floor50S}{mask_psnr}{27.00}{}{1}
\resultdef{split2/jeep_posefix_B_bases-S2-floor50S}{mask_ssim}{0.784}{}{1}
\resultdef{split2/jeep_posefix_B_bases-S2-floor50S}{mid_lpips}{0.050}{}{1}
\resultdef{split2/jeep_posefix_B_bases-S2-floor50S}{mid_mask_lpips}{0.120}{}{1}
\resultdef{split2/jeep_posefix_B_bases-S2-floor50S}{mid_mask_psnr}{26.75}{}{1}
\resultdef{split2/jeep_posefix_B_bases-S2-floor50S}{mid_mask_ssim}{0.776}{}{1}
\resultdef{split2/jeep_posefix_B_bases-S2-floor50S}{mid_psnr}{31.84}{}{1}
\resultdef{split2/jeep_posefix_B_bases-S2-floor50S}{mid_ssim}{0.893}{}{1}
\resultdef{split2/jeep_posefix_B_bases-S2-floor50S}{n_dynamic}{19433}{}{1}
\resultdef{split2/jeep_posefix_B_bases-S2-floor50S}{n_static}{68726}{}{1}
\resultdef{split2/jeep_posefix_B_bases-S2-floor50S}{psnr}{32.08}{}{1}
\resultdef{split2/jeep_posefix_B_bases-S2-floor50S}{ssim}{0.896}{}{1}
\resultdef{split2/jeep_posefix_B_bases-S2-floor50S}{tides_auc_g2s}{0.657}{}{1}
\resultdef{split2/jeep_posefix_B_bases-S2-floor50S}{tides_auc_s2g}{0.943}{}{1}
\resultdef{split2/jeep_posefix_B_bases-S2-floor50S}{tides_f1}{0.705}{}{1}
\resultdef{split2/jeep_posefix_B_bases-S2-floor50S}{tides_f1_off}{0.691}{}{1}
\resultdef{split2/jeep_posefix_B_bases-S2-floor50S}{tides_f1_on}{0.718}{}{1}
\resultdef{split2/jeep_posefix_B_bases-S2-floor50S}{tides_lnn}{0.281}{}{1}
\resultdef{split2/jeep_posefix_B_bases-S2-floor50S}{tides_ratio}{0.54}{}{1}
\resultdef{split2/jeep_posefix_B_bases-S2-floor50S}{train_minutes}{51}{}{1}
\resultdef{split2/jeep_posefix_B_bases-S2-gate}{iter_ms_p50}{69}{}{1}
\resultdef{split2/jeep_posefix_B_bases-S2-gate}{iter_ms_p95}{102}{}{1}
\resultdef{split2/jeep_posefix_B_bases-S2-gate}{lpips}{0.049}{}{1}
\resultdef{split2/jeep_posefix_B_bases-S2-gate}{mask_lpips}{0.116}{}{1}
\resultdef{split2/jeep_posefix_B_bases-S2-gate}{mask_psnr}{27.05}{}{1}
\resultdef{split2/jeep_posefix_B_bases-S2-gate}{mask_ssim}{0.786}{}{1}
\resultdef{split2/jeep_posefix_B_bases-S2-gate}{mid_lpips}{0.050}{}{1}
\resultdef{split2/jeep_posefix_B_bases-S2-gate}{mid_mask_lpips}{0.118}{}{1}
\resultdef{split2/jeep_posefix_B_bases-S2-gate}{mid_mask_psnr}{26.85}{}{1}
\resultdef{split2/jeep_posefix_B_bases-S2-gate}{mid_mask_ssim}{0.779}{}{1}
\resultdef{split2/jeep_posefix_B_bases-S2-gate}{mid_psnr}{31.77}{}{1}
\resultdef{split2/jeep_posefix_B_bases-S2-gate}{mid_ssim}{0.893}{}{1}
\resultdef{split2/jeep_posefix_B_bases-S2-gate}{n_dynamic}{26850}{}{1}
\resultdef{split2/jeep_posefix_B_bases-S2-gate}{n_static}{68428}{}{1}
\resultdef{split2/jeep_posefix_B_bases-S2-gate}{psnr}{32.03}{}{1}
\resultdef{split2/jeep_posefix_B_bases-S2-gate}{ssim}{0.896}{}{1}
\resultdef{split2/jeep_posefix_B_bases-S2-gate}{tides_auc_g2s}{0.657}{}{1}
\resultdef{split2/jeep_posefix_B_bases-S2-gate}{tides_auc_s2g}{0.947}{}{1}
\resultdef{split2/jeep_posefix_B_bases-S2-gate}{tides_f1}{0.709}{}{1}
\resultdef{split2/jeep_posefix_B_bases-S2-gate}{tides_f1_off}{0.696}{}{1}
\resultdef{split2/jeep_posefix_B_bases-S2-gate}{tides_f1_on}{0.722}{}{1}
\resultdef{split2/jeep_posefix_B_bases-S2-gate}{tides_lnn}{0.276}{}{1}
\resultdef{split2/jeep_posefix_B_bases-S2-gate}{tides_ratio}{0.53}{}{1}
\resultdef{split2/jeep_posefix_B_bases-S2-gate}{train_minutes}{34}{}{1}
\resultdef{split2/jeep_posefix_B_bases-S2-gate0}{iter_ms_p50}{111}{}{1}
\resultdef{split2/jeep_posefix_B_bases-S2-gate0}{iter_ms_p95}{158}{}{1}
\resultdef{split2/jeep_posefix_B_bases-S2-gate0}{lpips}{0.049}{}{1}
\resultdef{split2/jeep_posefix_B_bases-S2-gate0}{mask_lpips}{0.115}{}{1}
\resultdef{split2/jeep_posefix_B_bases-S2-gate0}{mask_psnr}{26.98}{}{1}
\resultdef{split2/jeep_posefix_B_bases-S2-gate0}{mask_ssim}{0.785}{}{1}
\resultdef{split2/jeep_posefix_B_bases-S2-gate0}{mid_lpips}{0.050}{}{1}
\resultdef{split2/jeep_posefix_B_bases-S2-gate0}{mid_mask_lpips}{0.118}{}{1}
\resultdef{split2/jeep_posefix_B_bases-S2-gate0}{mid_mask_psnr}{26.76}{}{1}
\resultdef{split2/jeep_posefix_B_bases-S2-gate0}{mid_mask_ssim}{0.777}{}{1}
\resultdef{split2/jeep_posefix_B_bases-S2-gate0}{mid_psnr}{31.66}{}{1}
\resultdef{split2/jeep_posefix_B_bases-S2-gate0}{mid_ssim}{0.892}{}{1}
\resultdef{split2/jeep_posefix_B_bases-S2-gate0}{n_dynamic}{35990}{}{1}
\resultdef{split2/jeep_posefix_B_bases-S2-gate0}{n_static}{60476}{}{1}
\resultdef{split2/jeep_posefix_B_bases-S2-gate0}{psnr}{31.95}{}{1}
\resultdef{split2/jeep_posefix_B_bases-S2-gate0}{ssim}{0.895}{}{1}
\resultdef{split2/jeep_posefix_B_bases-S2-gate0}{tides_auc_g2s}{0.656}{}{1}
\resultdef{split2/jeep_posefix_B_bases-S2-gate0}{tides_auc_s2g}{0.948}{}{1}
\resultdef{split2/jeep_posefix_B_bases-S2-gate0}{tides_f1}{0.709}{}{1}
\resultdef{split2/jeep_posefix_B_bases-S2-gate0}{tides_f1_off}{0.697}{}{1}
\resultdef{split2/jeep_posefix_B_bases-S2-gate0}{tides_f1_on}{0.721}{}{1}
\resultdef{split2/jeep_posefix_B_bases-S2-gate0}{tides_lnn}{0.276}{}{1}
\resultdef{split2/jeep_posefix_B_bases-S2-gate0}{tides_ratio}{0.53}{}{1}
\resultdef{split2/jeep_posefix_B_bases-S2-gate0}{train_minutes}{55}{}{1}
\resultdef{split2/jeep_posefix_B_bases-S2-gateU}{iter_ms_p50}{70}{42}{2}
\resultdef{split2/jeep_posefix_B_bases-S2-gateU}{iter_ms_p95}{114}{72}{2}
\resultdef{split2/jeep_posefix_B_bases-S2-gateU}{lpips}{0.047}{0.000}{2}
\resultdef{split2/jeep_posefix_B_bases-S2-gateU}{mask_lpips}{0.111}{0.001}{2}
\resultdef{split2/jeep_posefix_B_bases-S2-gateU}{mask_psnr}{27.13}{0.01}{2}
\resultdef{split2/jeep_posefix_B_bases-S2-gateU}{mask_ssim}{0.787}{0.001}{2}
\resultdef{split2/jeep_posefix_B_bases-S2-gateU}{mid_lpips}{0.049}{0.000}{2}
\resultdef{split2/jeep_posefix_B_bases-S2-gateU}{mid_mask_lpips}{0.115}{0.001}{2}
\resultdef{split2/jeep_posefix_B_bases-S2-gateU}{mid_mask_psnr}{26.81}{0.01}{2}
\resultdef{split2/jeep_posefix_B_bases-S2-gateU}{mid_mask_ssim}{0.776}{0.002}{2}
\resultdef{split2/jeep_posefix_B_bases-S2-gateU}{mid_psnr}{31.81}{0.03}{2}
\resultdef{split2/jeep_posefix_B_bases-S2-gateU}{mid_ssim}{0.893}{0.000}{2}
\resultdef{split2/jeep_posefix_B_bases-S2-gateU}{n_dynamic}{33370}{1006}{2}
\resultdef{split2/jeep_posefix_B_bases-S2-gateU}{n_static}{46498}{1710}{2}
\resultdef{split2/jeep_posefix_B_bases-S2-gateU}{psnr}{32.10}{0.00}{2}
\resultdef{split2/jeep_posefix_B_bases-S2-gateU}{ssim}{0.896}{0.000}{2}
\resultdef{split2/jeep_posefix_B_bases-S2-gateU}{tides_auc_g2s}{0.657}{}{1}
\resultdef{split2/jeep_posefix_B_bases-S2-gateU}{tides_auc_s2g}{0.946}{}{1}
\resultdef{split2/jeep_posefix_B_bases-S2-gateU}{tides_f1}{0.708}{}{1}
\resultdef{split2/jeep_posefix_B_bases-S2-gateU}{tides_f1_off}{0.695}{}{1}
\resultdef{split2/jeep_posefix_B_bases-S2-gateU}{tides_f1_on}{0.720}{}{1}
\resultdef{split2/jeep_posefix_B_bases-S2-gateU}{tides_lnn}{0.277}{}{1}
\resultdef{split2/jeep_posefix_B_bases-S2-gateU}{tides_ratio}{0.54}{}{1}
\resultdef{split2/jeep_posefix_B_bases-S2-gateU}{train_minutes}{34}{20}{2}
\resultdef{split2/jeep_posefix_B_bases-S2-gateU0}{iter_ms_p50}{114}{}{1}
\resultdef{split2/jeep_posefix_B_bases-S2-gateU0}{iter_ms_p95}{172}{}{1}
\resultdef{split2/jeep_posefix_B_bases-S2-gateU0}{lpips}{0.048}{}{1}
\resultdef{split2/jeep_posefix_B_bases-S2-gateU0}{mask_lpips}{0.109}{}{1}
\resultdef{split2/jeep_posefix_B_bases-S2-gateU0}{mask_psnr}{27.10}{}{1}
\resultdef{split2/jeep_posefix_B_bases-S2-gateU0}{mask_ssim}{0.787}{}{1}
\resultdef{split2/jeep_posefix_B_bases-S2-gateU0}{mid_lpips}{0.049}{}{1}
\resultdef{split2/jeep_posefix_B_bases-S2-gateU0}{mid_mask_lpips}{0.113}{}{1}
\resultdef{split2/jeep_posefix_B_bases-S2-gateU0}{mid_mask_psnr}{26.81}{}{1}
\resultdef{split2/jeep_posefix_B_bases-S2-gateU0}{mid_mask_ssim}{0.776}{}{1}
\resultdef{split2/jeep_posefix_B_bases-S2-gateU0}{mid_psnr}{31.78}{}{1}
\resultdef{split2/jeep_posefix_B_bases-S2-gateU0}{mid_ssim}{0.892}{}{1}
\resultdef{split2/jeep_posefix_B_bases-S2-gateU0}{n_dynamic}{33556}{}{1}
\resultdef{split2/jeep_posefix_B_bases-S2-gateU0}{n_static}{45300}{}{1}
\resultdef{split2/jeep_posefix_B_bases-S2-gateU0}{psnr}{32.05}{}{1}
\resultdef{split2/jeep_posefix_B_bases-S2-gateU0}{ssim}{0.895}{}{1}
\resultdef{split2/jeep_posefix_B_bases-S2-gateU0}{tides_auc_g2s}{0.656}{}{1}
\resultdef{split2/jeep_posefix_B_bases-S2-gateU0}{tides_auc_s2g}{0.946}{}{1}
\resultdef{split2/jeep_posefix_B_bases-S2-gateU0}{tides_f1}{0.707}{}{1}
\resultdef{split2/jeep_posefix_B_bases-S2-gateU0}{tides_f1_off}{0.694}{}{1}
\resultdef{split2/jeep_posefix_B_bases-S2-gateU0}{tides_f1_on}{0.721}{}{1}
\resultdef{split2/jeep_posefix_B_bases-S2-gateU0}{tides_lnn}{0.277}{}{1}
\resultdef{split2/jeep_posefix_B_bases-S2-gateU0}{tides_ratio}{0.54}{}{1}
\resultdef{split2/jeep_posefix_B_bases-S2-gateU0}{train_minutes}{54}{}{1}
\resultdef{split2/jeep_posefix_B_bases-S2-gateUNB}{iter_ms_p50}{111}{}{1}
\resultdef{split2/jeep_posefix_B_bases-S2-gateUNB}{iter_ms_p95}{157}{}{1}
\resultdef{split2/jeep_posefix_B_bases-S2-gateUNB}{lpips}{0.049}{}{1}
\resultdef{split2/jeep_posefix_B_bases-S2-gateUNB}{mask_lpips}{0.117}{}{1}
\resultdef{split2/jeep_posefix_B_bases-S2-gateUNB}{mask_psnr}{27.07}{}{1}
\resultdef{split2/jeep_posefix_B_bases-S2-gateUNB}{mask_ssim}{0.788}{}{1}
\resultdef{split2/jeep_posefix_B_bases-S2-gateUNB}{mid_lpips}{0.050}{}{1}
\resultdef{split2/jeep_posefix_B_bases-S2-gateUNB}{mid_mask_lpips}{0.121}{}{1}
\resultdef{split2/jeep_posefix_B_bases-S2-gateUNB}{mid_mask_psnr}{26.81}{}{1}
\resultdef{split2/jeep_posefix_B_bases-S2-gateUNB}{mid_mask_ssim}{0.779}{}{1}
\resultdef{split2/jeep_posefix_B_bases-S2-gateUNB}{mid_psnr}{31.90}{}{1}
\resultdef{split2/jeep_posefix_B_bases-S2-gateUNB}{mid_ssim}{0.895}{}{1}
\resultdef{split2/jeep_posefix_B_bases-S2-gateUNB}{n_dynamic}{17048}{}{1}
\resultdef{split2/jeep_posefix_B_bases-S2-gateUNB}{n_static}{78417}{}{1}
\resultdef{split2/jeep_posefix_B_bases-S2-gateUNB}{psnr}{32.16}{}{1}
\resultdef{split2/jeep_posefix_B_bases-S2-gateUNB}{ssim}{0.897}{}{1}
\resultdef{split2/jeep_posefix_B_bases-S2-gateUNB}{tides_auc_g2s}{0.657}{}{1}
\resultdef{split2/jeep_posefix_B_bases-S2-gateUNB}{tides_auc_s2g}{0.944}{}{1}
\resultdef{split2/jeep_posefix_B_bases-S2-gateUNB}{tides_f1}{0.704}{}{1}
\resultdef{split2/jeep_posefix_B_bases-S2-gateUNB}{tides_f1_off}{0.692}{}{1}
\resultdef{split2/jeep_posefix_B_bases-S2-gateUNB}{tides_f1_on}{0.717}{}{1}
\resultdef{split2/jeep_posefix_B_bases-S2-gateUNB}{tides_lnn}{0.281}{}{1}
\resultdef{split2/jeep_posefix_B_bases-S2-gateUNB}{tides_ratio}{0.54}{}{1}
\resultdef{split2/jeep_posefix_B_bases-S2-gateUNB}{train_minutes}{52}{}{1}
\resultdef{split2/jeep_posefix_B_bases-S2-nobuf}{iter_ms_p50}{86}{19}{2}
\resultdef{split2/jeep_posefix_B_bases-S2-nobuf}{iter_ms_p95}{136}{40}{2}
\resultdef{split2/jeep_posefix_B_bases-S2-nobuf}{lpips}{0.049}{0.000}{2}
\resultdef{split2/jeep_posefix_B_bases-S2-nobuf}{mask_lpips}{0.119}{0.000}{2}
\resultdef{split2/jeep_posefix_B_bases-S2-nobuf}{mask_psnr}{27.00}{0.03}{2}
\resultdef{split2/jeep_posefix_B_bases-S2-nobuf}{mask_ssim}{0.784}{0.001}{2}
\resultdef{split2/jeep_posefix_B_bases-S2-nobuf}{mid_lpips}{0.050}{0.000}{2}
\resultdef{split2/jeep_posefix_B_bases-S2-nobuf}{mid_mask_lpips}{0.123}{0.000}{2}
\resultdef{split2/jeep_posefix_B_bases-S2-nobuf}{mid_mask_psnr}{26.72}{0.01}{2}
\resultdef{split2/jeep_posefix_B_bases-S2-nobuf}{mid_mask_ssim}{0.774}{0.001}{2}
\resultdef{split2/jeep_posefix_B_bases-S2-nobuf}{mid_psnr}{31.86}{0.03}{2}
\resultdef{split2/jeep_posefix_B_bases-S2-nobuf}{mid_ssim}{0.894}{0.000}{2}
\resultdef{split2/jeep_posefix_B_bases-S2-nobuf}{n_dynamic}{17192}{930}{2}
\resultdef{split2/jeep_posefix_B_bases-S2-nobuf}{n_static}{78732}{816}{2}
\resultdef{split2/jeep_posefix_B_bases-S2-nobuf}{psnr}{32.12}{0.01}{2}
\resultdef{split2/jeep_posefix_B_bases-S2-nobuf}{ssim}{0.896}{0.000}{2}
\resultdef{split2/jeep_posefix_B_bases-S2-nobuf}{tides_auc_g2s}{0.656}{}{1}
\resultdef{split2/jeep_posefix_B_bases-S2-nobuf}{tides_auc_s2g}{0.943}{}{1}
\resultdef{split2/jeep_posefix_B_bases-S2-nobuf}{tides_f1}{0.703}{}{1}
\resultdef{split2/jeep_posefix_B_bases-S2-nobuf}{tides_f1_off}{0.690}{}{1}
\resultdef{split2/jeep_posefix_B_bases-S2-nobuf}{tides_f1_on}{0.716}{}{1}
\resultdef{split2/jeep_posefix_B_bases-S2-nobuf}{tides_lnn}{0.282}{}{1}
\resultdef{split2/jeep_posefix_B_bases-S2-nobuf}{tides_ratio}{0.54}{}{1}
\resultdef{split2/jeep_posefix_B_bases-S2-nobuf}{train_minutes}{41}{9}{2}
\resultdef{split2/jeep_posefix_C_bases-S2-ctrl}{iter_ms_p50}{90}{27}{2}
\resultdef{split2/jeep_posefix_C_bases-S2-ctrl}{iter_ms_p95}{147}{62}{2}
\resultdef{split2/jeep_posefix_C_bases-S2-ctrl}{lpips}{0.057}{0.001}{2}
\resultdef{split2/jeep_posefix_C_bases-S2-ctrl}{mask_lpips}{0.130}{0.001}{2}
\resultdef{split2/jeep_posefix_C_bases-S2-ctrl}{mask_psnr}{25.37}{0.13}{2}
\resultdef{split2/jeep_posefix_C_bases-S2-ctrl}{mask_ssim}{0.729}{0.004}{2}
\resultdef{split2/jeep_posefix_C_bases-S2-ctrl}{mid_lpips}{0.063}{0.002}{2}
\resultdef{split2/jeep_posefix_C_bases-S2-ctrl}{mid_mask_lpips}{0.141}{0.001}{2}
\resultdef{split2/jeep_posefix_C_bases-S2-ctrl}{mid_mask_psnr}{24.75}{0.15}{2}
\resultdef{split2/jeep_posefix_C_bases-S2-ctrl}{mid_mask_ssim}{0.708}{0.004}{2}
\resultdef{split2/jeep_posefix_C_bases-S2-ctrl}{mid_psnr}{29.63}{0.30}{2}
\resultdef{split2/jeep_posefix_C_bases-S2-ctrl}{mid_ssim}{0.870}{0.004}{2}
\resultdef{split2/jeep_posefix_C_bases-S2-ctrl}{n_dynamic}{32977}{13517}{2}
\resultdef{split2/jeep_posefix_C_bases-S2-ctrl}{n_static}{60914}{9926}{2}
\resultdef{split2/jeep_posefix_C_bases-S2-ctrl}{psnr}{30.37}{0.22}{2}
\resultdef{split2/jeep_posefix_C_bases-S2-ctrl}{ssim}{0.878}{0.003}{2}
\resultdef{split2/jeep_posefix_C_bases-S2-ctrl}{tides_auc_g2s}{0.644}{}{1}
\resultdef{split2/jeep_posefix_C_bases-S2-ctrl}{tides_auc_s2g}{0.928}{}{1}
\resultdef{split2/jeep_posefix_C_bases-S2-ctrl}{tides_f1}{0.680}{}{1}
\resultdef{split2/jeep_posefix_C_bases-S2-ctrl}{tides_f1_off}{0.666}{}{1}
\resultdef{split2/jeep_posefix_C_bases-S2-ctrl}{tides_f1_on}{0.694}{}{1}
\resultdef{split2/jeep_posefix_C_bases-S2-ctrl}{tides_lnn}{0.296}{}{1}
\resultdef{split2/jeep_posefix_C_bases-S2-ctrl}{tides_ratio}{0.53}{}{1}
\resultdef{split2/jeep_posefix_C_bases-S2-ctrl}{train_minutes}{44}{14}{2}
\resultdef{split2/jeep_posefix_C_bases-S2-early}{iter_ms_p50}{110}{}{1}
\resultdef{split2/jeep_posefix_C_bases-S2-early}{iter_ms_p95}{170}{}{1}
\resultdef{split2/jeep_posefix_C_bases-S2-early}{lpips}{0.057}{}{1}
\resultdef{split2/jeep_posefix_C_bases-S2-early}{mask_lpips}{0.129}{}{1}
\resultdef{split2/jeep_posefix_C_bases-S2-early}{mask_psnr}{25.46}{}{1}
\resultdef{split2/jeep_posefix_C_bases-S2-early}{mask_ssim}{0.731}{}{1}
\resultdef{split2/jeep_posefix_C_bases-S2-early}{mid_lpips}{0.062}{}{1}
\resultdef{split2/jeep_posefix_C_bases-S2-early}{mid_mask_lpips}{0.139}{}{1}
\resultdef{split2/jeep_posefix_C_bases-S2-early}{mid_mask_psnr}{24.84}{}{1}
\resultdef{split2/jeep_posefix_C_bases-S2-early}{mid_mask_ssim}{0.710}{}{1}
\resultdef{split2/jeep_posefix_C_bases-S2-early}{mid_psnr}{29.78}{}{1}
\resultdef{split2/jeep_posefix_C_bases-S2-early}{mid_ssim}{0.872}{}{1}
\resultdef{split2/jeep_posefix_C_bases-S2-early}{n_dynamic}{24644}{}{1}
\resultdef{split2/jeep_posefix_C_bases-S2-early}{n_static}{70383}{}{1}
\resultdef{split2/jeep_posefix_C_bases-S2-early}{psnr}{30.49}{}{1}
\resultdef{split2/jeep_posefix_C_bases-S2-early}{ssim}{0.879}{}{1}
\resultdef{split2/jeep_posefix_C_bases-S2-early}{tides_auc_g2s}{0.644}{}{1}
\resultdef{split2/jeep_posefix_C_bases-S2-early}{tides_auc_s2g}{0.930}{}{1}
\resultdef{split2/jeep_posefix_C_bases-S2-early}{tides_f1}{0.678}{}{1}
\resultdef{split2/jeep_posefix_C_bases-S2-early}{tides_f1_off}{0.664}{}{1}
\resultdef{split2/jeep_posefix_C_bases-S2-early}{tides_f1_on}{0.693}{}{1}
\resultdef{split2/jeep_posefix_C_bases-S2-early}{tides_lnn}{0.295}{}{1}
\resultdef{split2/jeep_posefix_C_bases-S2-early}{tides_ratio}{0.53}{}{1}
\resultdef{split2/jeep_posefix_C_bases-S2-early}{train_minutes}{53}{}{1}
\resultdef{split2/jeep_posefix_C_bases-S2-evsplit}{iter_ms_p50}{68}{}{1}
\resultdef{split2/jeep_posefix_C_bases-S2-evsplit}{iter_ms_p95}{100}{}{1}
\resultdef{split2/jeep_posefix_C_bases-S2-evsplit}{lpips}{0.062}{}{1}
\resultdef{split2/jeep_posefix_C_bases-S2-evsplit}{mask_lpips}{0.149}{}{1}
\resultdef{split2/jeep_posefix_C_bases-S2-evsplit}{mask_psnr}{24.88}{}{1}
\resultdef{split2/jeep_posefix_C_bases-S2-evsplit}{mask_ssim}{0.721}{}{1}
\resultdef{split2/jeep_posefix_C_bases-S2-evsplit}{mid_lpips}{0.066}{}{1}
\resultdef{split2/jeep_posefix_C_bases-S2-evsplit}{mid_mask_lpips}{0.155}{}{1}
\resultdef{split2/jeep_posefix_C_bases-S2-evsplit}{mid_mask_psnr}{24.42}{}{1}
\resultdef{split2/jeep_posefix_C_bases-S2-evsplit}{mid_mask_ssim}{0.707}{}{1}
\resultdef{split2/jeep_posefix_C_bases-S2-evsplit}{mid_psnr}{29.59}{}{1}
\resultdef{split2/jeep_posefix_C_bases-S2-evsplit}{mid_ssim}{0.874}{}{1}
\resultdef{split2/jeep_posefix_C_bases-S2-evsplit}{n_dynamic}{14241}{}{1}
\resultdef{split2/jeep_posefix_C_bases-S2-evsplit}{n_static}{89507}{}{1}
\resultdef{split2/jeep_posefix_C_bases-S2-evsplit}{psnr}{30.22}{}{1}
\resultdef{split2/jeep_posefix_C_bases-S2-evsplit}{ssim}{0.879}{}{1}
\resultdef{split2/jeep_posefix_C_bases-S2-evsplit}{tides_auc_g2s}{0.635}{}{1}
\resultdef{split2/jeep_posefix_C_bases-S2-evsplit}{tides_auc_s2g}{0.916}{}{1}
\resultdef{split2/jeep_posefix_C_bases-S2-evsplit}{tides_f1}{0.664}{}{1}
\resultdef{split2/jeep_posefix_C_bases-S2-evsplit}{tides_f1_off}{0.650}{}{1}
\resultdef{split2/jeep_posefix_C_bases-S2-evsplit}{tides_f1_on}{0.679}{}{1}
\resultdef{split2/jeep_posefix_C_bases-S2-evsplit}{tides_lnn}{0.308}{}{1}
\resultdef{split2/jeep_posefix_C_bases-S2-evsplit}{tides_ratio}{0.53}{}{1}
\resultdef{split2/jeep_posefix_C_bases-S2-evsplit}{train_minutes}{32}{}{1}
\resultdef{split2/jeep_posefix_C_bases-S2-floor100B}{iter_ms_p50}{112}{}{1}
\resultdef{split2/jeep_posefix_C_bases-S2-floor100B}{iter_ms_p95}{176}{}{1}
\resultdef{split2/jeep_posefix_C_bases-S2-floor100B}{lpips}{0.057}{}{1}
\resultdef{split2/jeep_posefix_C_bases-S2-floor100B}{mask_lpips}{0.132}{}{1}
\resultdef{split2/jeep_posefix_C_bases-S2-floor100B}{mask_psnr}{25.50}{}{1}
\resultdef{split2/jeep_posefix_C_bases-S2-floor100B}{mask_ssim}{0.737}{}{1}
\resultdef{split2/jeep_posefix_C_bases-S2-floor100B}{mid_lpips}{0.061}{}{1}
\resultdef{split2/jeep_posefix_C_bases-S2-floor100B}{mid_mask_lpips}{0.140}{}{1}
\resultdef{split2/jeep_posefix_C_bases-S2-floor100B}{mid_mask_psnr}{24.85}{}{1}
\resultdef{split2/jeep_posefix_C_bases-S2-floor100B}{mid_mask_ssim}{0.717}{}{1}
\resultdef{split2/jeep_posefix_C_bases-S2-floor100B}{mid_psnr}{30.10}{}{1}
\resultdef{split2/jeep_posefix_C_bases-S2-floor100B}{mid_ssim}{0.878}{}{1}
\resultdef{split2/jeep_posefix_C_bases-S2-floor100B}{n_dynamic}{11892}{}{1}
\resultdef{split2/jeep_posefix_C_bases-S2-floor100B}{n_static}{92708}{}{1}
\resultdef{split2/jeep_posefix_C_bases-S2-floor100B}{psnr}{30.72}{}{1}
\resultdef{split2/jeep_posefix_C_bases-S2-floor100B}{ssim}{0.883}{}{1}
\resultdef{split2/jeep_posefix_C_bases-S2-floor100B}{tides_auc_g2s}{0.638}{}{1}
\resultdef{split2/jeep_posefix_C_bases-S2-floor100B}{tides_auc_s2g}{0.924}{}{1}
\resultdef{split2/jeep_posefix_C_bases-S2-floor100B}{tides_f1}{0.668}{}{1}
\resultdef{split2/jeep_posefix_C_bases-S2-floor100B}{tides_f1_off}{0.653}{}{1}
\resultdef{split2/jeep_posefix_C_bases-S2-floor100B}{tides_f1_on}{0.683}{}{1}
\resultdef{split2/jeep_posefix_C_bases-S2-floor100B}{tides_lnn}{0.303}{}{1}
\resultdef{split2/jeep_posefix_C_bases-S2-floor100B}{tides_ratio}{0.53}{}{1}
\resultdef{split2/jeep_posefix_C_bases-S2-floor100B}{train_minutes}{54}{}{1}
\resultdef{split2/jeep_posefix_C_bases-S2-floor50B}{iter_ms_p50}{71}{}{1}
\resultdef{split2/jeep_posefix_C_bases-S2-floor50B}{iter_ms_p95}{104}{}{1}
\resultdef{split2/jeep_posefix_C_bases-S2-floor50B}{lpips}{0.058}{}{1}
\resultdef{split2/jeep_posefix_C_bases-S2-floor50B}{mask_lpips}{0.135}{}{1}
\resultdef{split2/jeep_posefix_C_bases-S2-floor50B}{mask_psnr}{25.53}{}{1}
\resultdef{split2/jeep_posefix_C_bases-S2-floor50B}{mask_ssim}{0.737}{}{1}
\resultdef{split2/jeep_posefix_C_bases-S2-floor50B}{mid_lpips}{0.062}{}{1}
\resultdef{split2/jeep_posefix_C_bases-S2-floor50B}{mid_mask_lpips}{0.143}{}{1}
\resultdef{split2/jeep_posefix_C_bases-S2-floor50B}{mid_mask_psnr}{25.01}{}{1}
\resultdef{split2/jeep_posefix_C_bases-S2-floor50B}{mid_mask_ssim}{0.720}{}{1}
\resultdef{split2/jeep_posefix_C_bases-S2-floor50B}{mid_psnr}{30.15}{}{1}
\resultdef{split2/jeep_posefix_C_bases-S2-floor50B}{mid_ssim}{0.878}{}{1}
\resultdef{split2/jeep_posefix_C_bases-S2-floor50B}{n_dynamic}{27990}{}{1}
\resultdef{split2/jeep_posefix_C_bases-S2-floor50B}{n_static}{84693}{}{1}
\resultdef{split2/jeep_posefix_C_bases-S2-floor50B}{psnr}{30.72}{}{1}
\resultdef{split2/jeep_posefix_C_bases-S2-floor50B}{ssim}{0.883}{}{1}
\resultdef{split2/jeep_posefix_C_bases-S2-floor50B}{tides_auc_g2s}{0.639}{}{1}
\resultdef{split2/jeep_posefix_C_bases-S2-floor50B}{tides_auc_s2g}{0.911}{}{1}
\resultdef{split2/jeep_posefix_C_bases-S2-floor50B}{tides_f1}{0.660}{}{1}
\resultdef{split2/jeep_posefix_C_bases-S2-floor50B}{tides_f1_off}{0.644}{}{1}
\resultdef{split2/jeep_posefix_C_bases-S2-floor50B}{tides_f1_on}{0.677}{}{1}
\resultdef{split2/jeep_posefix_C_bases-S2-floor50B}{tides_lnn}{0.310}{}{1}
\resultdef{split2/jeep_posefix_C_bases-S2-floor50B}{tides_ratio}{0.55}{}{1}
\resultdef{split2/jeep_posefix_C_bases-S2-floor50B}{train_minutes}{34}{}{1}
\resultdef{split2/jeep_posefix_C_bases-S2-floor50S}{iter_ms_p50}{70}{}{1}
\resultdef{split2/jeep_posefix_C_bases-S2-floor50S}{iter_ms_p95}{102}{}{1}
\resultdef{split2/jeep_posefix_C_bases-S2-floor50S}{lpips}{0.057}{}{1}
\resultdef{split2/jeep_posefix_C_bases-S2-floor50S}{mask_lpips}{0.133}{}{1}
\resultdef{split2/jeep_posefix_C_bases-S2-floor50S}{mask_psnr}{25.46}{}{1}
\resultdef{split2/jeep_posefix_C_bases-S2-floor50S}{mask_ssim}{0.736}{}{1}
\resultdef{split2/jeep_posefix_C_bases-S2-floor50S}{mid_lpips}{0.062}{}{1}
\resultdef{split2/jeep_posefix_C_bases-S2-floor50S}{mid_mask_lpips}{0.144}{}{1}
\resultdef{split2/jeep_posefix_C_bases-S2-floor50S}{mid_mask_psnr}{24.86}{}{1}
\resultdef{split2/jeep_posefix_C_bases-S2-floor50S}{mid_mask_ssim}{0.718}{}{1}
\resultdef{split2/jeep_posefix_C_bases-S2-floor50S}{mid_psnr}{30.13}{}{1}
\resultdef{split2/jeep_posefix_C_bases-S2-floor50S}{mid_ssim}{0.877}{}{1}
\resultdef{split2/jeep_posefix_C_bases-S2-floor50S}{n_dynamic}{21471}{}{1}
\resultdef{split2/jeep_posefix_C_bases-S2-floor50S}{n_static}{78216}{}{1}
\resultdef{split2/jeep_posefix_C_bases-S2-floor50S}{psnr}{30.75}{}{1}
\resultdef{split2/jeep_posefix_C_bases-S2-floor50S}{ssim}{0.883}{}{1}
\resultdef{split2/jeep_posefix_C_bases-S2-floor50S}{tides_auc_g2s}{0.641}{}{1}
\resultdef{split2/jeep_posefix_C_bases-S2-floor50S}{tides_auc_s2g}{0.924}{}{1}
\resultdef{split2/jeep_posefix_C_bases-S2-floor50S}{tides_f1}{0.671}{}{1}
\resultdef{split2/jeep_posefix_C_bases-S2-floor50S}{tides_f1_off}{0.657}{}{1}
\resultdef{split2/jeep_posefix_C_bases-S2-floor50S}{tides_f1_on}{0.685}{}{1}
\resultdef{split2/jeep_posefix_C_bases-S2-floor50S}{tides_lnn}{0.301}{}{1}
\resultdef{split2/jeep_posefix_C_bases-S2-floor50S}{tides_ratio}{0.53}{}{1}
\resultdef{split2/jeep_posefix_C_bases-S2-floor50S}{train_minutes}{33}{}{1}
\resultdef{split2/jeep_posefix_C_bases-S2-gate}{iter_ms_p50}{109}{}{1}
\resultdef{split2/jeep_posefix_C_bases-S2-gate}{iter_ms_p95}{166}{}{1}
\resultdef{split2/jeep_posefix_C_bases-S2-gate}{lpips}{0.062}{}{1}
\resultdef{split2/jeep_posefix_C_bases-S2-gate}{mask_lpips}{0.149}{}{1}
\resultdef{split2/jeep_posefix_C_bases-S2-gate}{mask_psnr}{25.06}{}{1}
\resultdef{split2/jeep_posefix_C_bases-S2-gate}{mask_ssim}{0.729}{}{1}
\resultdef{split2/jeep_posefix_C_bases-S2-gate}{mid_lpips}{0.066}{}{1}
\resultdef{split2/jeep_posefix_C_bases-S2-gate}{mid_mask_lpips}{0.156}{}{1}
\resultdef{split2/jeep_posefix_C_bases-S2-gate}{mid_mask_psnr}{24.53}{}{1}
\resultdef{split2/jeep_posefix_C_bases-S2-gate}{mid_mask_ssim}{0.714}{}{1}
\resultdef{split2/jeep_posefix_C_bases-S2-gate}{mid_psnr}{29.82}{}{1}
\resultdef{split2/jeep_posefix_C_bases-S2-gate}{mid_ssim}{0.875}{}{1}
\resultdef{split2/jeep_posefix_C_bases-S2-gate}{n_dynamic}{12225}{}{1}
\resultdef{split2/jeep_posefix_C_bases-S2-gate}{n_static}{96873}{}{1}
\resultdef{split2/jeep_posefix_C_bases-S2-gate}{psnr}{30.40}{}{1}
\resultdef{split2/jeep_posefix_C_bases-S2-gate}{ssim}{0.880}{}{1}
\resultdef{split2/jeep_posefix_C_bases-S2-gate}{tides_auc_g2s}{0.632}{}{1}
\resultdef{split2/jeep_posefix_C_bases-S2-gate}{tides_auc_s2g}{0.908}{}{1}
\resultdef{split2/jeep_posefix_C_bases-S2-gate}{tides_f1}{0.656}{}{1}
\resultdef{split2/jeep_posefix_C_bases-S2-gate}{tides_f1_off}{0.641}{}{1}
\resultdef{split2/jeep_posefix_C_bases-S2-gate}{tides_f1_on}{0.672}{}{1}
\resultdef{split2/jeep_posefix_C_bases-S2-gate}{tides_lnn}{0.315}{}{1}
\resultdef{split2/jeep_posefix_C_bases-S2-gate}{tides_ratio}{0.53}{}{1}
\resultdef{split2/jeep_posefix_C_bases-S2-gate}{train_minutes}{53}{}{1}
\resultdef{split2/jeep_posefix_C_bases-S2-gate0}{iter_ms_p50}{111}{}{1}
\resultdef{split2/jeep_posefix_C_bases-S2-gate0}{iter_ms_p95}{155}{}{1}
\resultdef{split2/jeep_posefix_C_bases-S2-gate0}{lpips}{0.059}{}{1}
\resultdef{split2/jeep_posefix_C_bases-S2-gate0}{mask_lpips}{0.125}{}{1}
\resultdef{split2/jeep_posefix_C_bases-S2-gate0}{mask_psnr}{25.50}{}{1}
\resultdef{split2/jeep_posefix_C_bases-S2-gate0}{mask_ssim}{0.736}{}{1}
\resultdef{split2/jeep_posefix_C_bases-S2-gate0}{mid_lpips}{0.064}{}{1}
\resultdef{split2/jeep_posefix_C_bases-S2-gate0}{mid_mask_lpips}{0.135}{}{1}
\resultdef{split2/jeep_posefix_C_bases-S2-gate0}{mid_mask_psnr}{24.84}{}{1}
\resultdef{split2/jeep_posefix_C_bases-S2-gate0}{mid_mask_ssim}{0.716}{}{1}
\resultdef{split2/jeep_posefix_C_bases-S2-gate0}{mid_psnr}{28.82}{}{1}
\resultdef{split2/jeep_posefix_C_bases-S2-gate0}{mid_ssim}{0.865}{}{1}
\resultdef{split2/jeep_posefix_C_bases-S2-gate0}{n_dynamic}{38930}{}{1}
\resultdef{split2/jeep_posefix_C_bases-S2-gate0}{n_static}{66443}{}{1}
\resultdef{split2/jeep_posefix_C_bases-S2-gate0}{psnr}{29.76}{}{1}
\resultdef{split2/jeep_posefix_C_bases-S2-gate0}{ssim}{0.874}{}{1}
\resultdef{split2/jeep_posefix_C_bases-S2-gate0}{tides_auc_g2s}{0.645}{}{1}
\resultdef{split2/jeep_posefix_C_bases-S2-gate0}{tides_auc_s2g}{0.940}{}{1}
\resultdef{split2/jeep_posefix_C_bases-S2-gate0}{tides_f1}{0.688}{}{1}
\resultdef{split2/jeep_posefix_C_bases-S2-gate0}{tides_f1_off}{0.674}{}{1}
\resultdef{split2/jeep_posefix_C_bases-S2-gate0}{tides_f1_on}{0.702}{}{1}
\resultdef{split2/jeep_posefix_C_bases-S2-gate0}{tides_lnn}{0.286}{}{1}
\resultdef{split2/jeep_posefix_C_bases-S2-gate0}{tides_ratio}{0.51}{}{1}
\resultdef{split2/jeep_posefix_C_bases-S2-gate0}{train_minutes}{53}{}{1}
\resultdef{split2/jeep_posefix_C_bases-S2-gateU}{iter_ms_p50}{108}{3}{2}
\resultdef{split2/jeep_posefix_C_bases-S2-gateU}{iter_ms_p95}{163}{13}{2}
\resultdef{split2/jeep_posefix_C_bases-S2-gateU}{lpips}{0.057}{0.000}{2}
\resultdef{split2/jeep_posefix_C_bases-S2-gateU}{mask_lpips}{0.130}{0.001}{2}
\resultdef{split2/jeep_posefix_C_bases-S2-gateU}{mask_psnr}{25.54}{0.15}{2}
\resultdef{split2/jeep_posefix_C_bases-S2-gateU}{mask_ssim}{0.736}{0.004}{2}
\resultdef{split2/jeep_posefix_C_bases-S2-gateU}{mid_lpips}{0.061}{0.000}{2}
\resultdef{split2/jeep_posefix_C_bases-S2-gateU}{mid_mask_lpips}{0.140}{0.003}{2}
\resultdef{split2/jeep_posefix_C_bases-S2-gateU}{mid_mask_psnr}{24.85}{0.27}{2}
\resultdef{split2/jeep_posefix_C_bases-S2-gateU}{mid_mask_ssim}{0.715}{0.008}{2}
\resultdef{split2/jeep_posefix_C_bases-S2-gateU}{mid_psnr}{29.95}{0.25}{2}
\resultdef{split2/jeep_posefix_C_bases-S2-gateU}{mid_ssim}{0.875}{0.003}{2}
\resultdef{split2/jeep_posefix_C_bases-S2-gateU}{n_dynamic}{29280}{11517}{2}
\resultdef{split2/jeep_posefix_C_bases-S2-gateU}{n_static}{66564}{8231}{2}
\resultdef{split2/jeep_posefix_C_bases-S2-gateU}{psnr}{30.64}{0.16}{2}
\resultdef{split2/jeep_posefix_C_bases-S2-gateU}{ssim}{0.881}{0.002}{2}
\resultdef{split2/jeep_posefix_C_bases-S2-gateU}{tides_auc_g2s}{0.643}{}{1}
\resultdef{split2/jeep_posefix_C_bases-S2-gateU}{tides_auc_s2g}{0.929}{}{1}
\resultdef{split2/jeep_posefix_C_bases-S2-gateU}{tides_f1}{0.679}{}{1}
\resultdef{split2/jeep_posefix_C_bases-S2-gateU}{tides_f1_off}{0.663}{}{1}
\resultdef{split2/jeep_posefix_C_bases-S2-gateU}{tides_f1_on}{0.694}{}{1}
\resultdef{split2/jeep_posefix_C_bases-S2-gateU}{tides_lnn}{0.297}{}{1}
\resultdef{split2/jeep_posefix_C_bases-S2-gateU}{tides_ratio}{0.53}{}{1}
\resultdef{split2/jeep_posefix_C_bases-S2-gateU}{train_minutes}{50}{1}{2}
\resultdef{split2/jeep_posefix_C_bases-S2-gateU0}{iter_ms_p50}{112}{}{1}
\resultdef{split2/jeep_posefix_C_bases-S2-gateU0}{iter_ms_p95}{160}{}{1}
\resultdef{split2/jeep_posefix_C_bases-S2-gateU0}{lpips}{0.057}{}{1}
\resultdef{split2/jeep_posefix_C_bases-S2-gateU0}{mask_lpips}{0.135}{}{1}
\resultdef{split2/jeep_posefix_C_bases-S2-gateU0}{mask_psnr}{25.41}{}{1}
\resultdef{split2/jeep_posefix_C_bases-S2-gateU0}{mask_ssim}{0.731}{}{1}
\resultdef{split2/jeep_posefix_C_bases-S2-gateU0}{mid_lpips}{0.062}{}{1}
\resultdef{split2/jeep_posefix_C_bases-S2-gateU0}{mid_mask_lpips}{0.143}{}{1}
\resultdef{split2/jeep_posefix_C_bases-S2-gateU0}{mid_mask_psnr}{24.85}{}{1}
\resultdef{split2/jeep_posefix_C_bases-S2-gateU0}{mid_mask_ssim}{0.713}{}{1}
\resultdef{split2/jeep_posefix_C_bases-S2-gateU0}{mid_psnr}{30.08}{}{1}
\resultdef{split2/jeep_posefix_C_bases-S2-gateU0}{mid_ssim}{0.876}{}{1}
\resultdef{split2/jeep_posefix_C_bases-S2-gateU0}{n_dynamic}{23609}{}{1}
\resultdef{split2/jeep_posefix_C_bases-S2-gateU0}{n_static}{77193}{}{1}
\resultdef{split2/jeep_posefix_C_bases-S2-gateU0}{psnr}{30.67}{}{1}
\resultdef{split2/jeep_posefix_C_bases-S2-gateU0}{ssim}{0.882}{}{1}
\resultdef{split2/jeep_posefix_C_bases-S2-gateU0}{tides_auc_g2s}{0.641}{}{1}
\resultdef{split2/jeep_posefix_C_bases-S2-gateU0}{tides_auc_s2g}{0.916}{}{1}
\resultdef{split2/jeep_posefix_C_bases-S2-gateU0}{tides_f1}{0.666}{}{1}
\resultdef{split2/jeep_posefix_C_bases-S2-gateU0}{tides_f1_off}{0.650}{}{1}
\resultdef{split2/jeep_posefix_C_bases-S2-gateU0}{tides_f1_on}{0.681}{}{1}
\resultdef{split2/jeep_posefix_C_bases-S2-gateU0}{tides_lnn}{0.305}{}{1}
\resultdef{split2/jeep_posefix_C_bases-S2-gateU0}{tides_ratio}{0.55}{}{1}
\resultdef{split2/jeep_posefix_C_bases-S2-gateU0}{train_minutes}{53}{}{1}
\resultdef{split2/jeep_posefix_C_bases-S2-gateUNB}{iter_ms_p50}{110}{}{1}
\resultdef{split2/jeep_posefix_C_bases-S2-gateUNB}{iter_ms_p95}{154}{}{1}
\resultdef{split2/jeep_posefix_C_bases-S2-gateUNB}{lpips}{0.058}{}{1}
\resultdef{split2/jeep_posefix_C_bases-S2-gateUNB}{mask_lpips}{0.137}{}{1}
\resultdef{split2/jeep_posefix_C_bases-S2-gateUNB}{mask_psnr}{25.47}{}{1}
\resultdef{split2/jeep_posefix_C_bases-S2-gateUNB}{mask_ssim}{0.738}{}{1}
\resultdef{split2/jeep_posefix_C_bases-S2-gateUNB}{mid_lpips}{0.061}{}{1}
\resultdef{split2/jeep_posefix_C_bases-S2-gateUNB}{mid_mask_lpips}{0.144}{}{1}
\resultdef{split2/jeep_posefix_C_bases-S2-gateUNB}{mid_mask_psnr}{24.96}{}{1}
\resultdef{split2/jeep_posefix_C_bases-S2-gateUNB}{mid_mask_ssim}{0.722}{}{1}
\resultdef{split2/jeep_posefix_C_bases-S2-gateUNB}{mid_psnr}{30.16}{}{1}
\resultdef{split2/jeep_posefix_C_bases-S2-gateUNB}{mid_ssim}{0.878}{}{1}
\resultdef{split2/jeep_posefix_C_bases-S2-gateUNB}{n_dynamic}{13983}{}{1}
\resultdef{split2/jeep_posefix_C_bases-S2-gateUNB}{n_static}{100305}{}{1}
\resultdef{split2/jeep_posefix_C_bases-S2-gateUNB}{psnr}{30.73}{}{1}
\resultdef{split2/jeep_posefix_C_bases-S2-gateUNB}{ssim}{0.883}{}{1}
\resultdef{split2/jeep_posefix_C_bases-S2-gateUNB}{tides_auc_g2s}{0.638}{}{1}
\resultdef{split2/jeep_posefix_C_bases-S2-gateUNB}{tides_auc_s2g}{0.912}{}{1}
\resultdef{split2/jeep_posefix_C_bases-S2-gateUNB}{tides_f1}{0.659}{}{1}
\resultdef{split2/jeep_posefix_C_bases-S2-gateUNB}{tides_f1_off}{0.645}{}{1}
\resultdef{split2/jeep_posefix_C_bases-S2-gateUNB}{tides_f1_on}{0.673}{}{1}
\resultdef{split2/jeep_posefix_C_bases-S2-gateUNB}{tides_lnn}{0.310}{}{1}
\resultdef{split2/jeep_posefix_C_bases-S2-gateUNB}{tides_ratio}{0.56}{}{1}
\resultdef{split2/jeep_posefix_C_bases-S2-gateUNB}{train_minutes}{52}{}{1}
\resultdef{split2/jeep_posefix_C_bases-S2-nobuf}{iter_ms_p50}{264}{220}{2}
\resultdef{split2/jeep_posefix_C_bases-S2-nobuf}{iter_ms_p95}{478}{406}{2}
\resultdef{split2/jeep_posefix_C_bases-S2-nobuf}{lpips}{0.057}{0.000}{2}
\resultdef{split2/jeep_posefix_C_bases-S2-nobuf}{mask_lpips}{0.134}{0.000}{2}
\resultdef{split2/jeep_posefix_C_bases-S2-nobuf}{mask_psnr}{25.46}{0.05}{2}
\resultdef{split2/jeep_posefix_C_bases-S2-nobuf}{mask_ssim}{0.736}{0.001}{2}
\resultdef{split2/jeep_posefix_C_bases-S2-nobuf}{mid_lpips}{0.061}{0.000}{2}
\resultdef{split2/jeep_posefix_C_bases-S2-nobuf}{mid_mask_lpips}{0.144}{0.002}{2}
\resultdef{split2/jeep_posefix_C_bases-S2-nobuf}{mid_mask_psnr}{24.80}{0.10}{2}
\resultdef{split2/jeep_posefix_C_bases-S2-nobuf}{mid_mask_ssim}{0.716}{0.001}{2}
\resultdef{split2/jeep_posefix_C_bases-S2-nobuf}{mid_psnr}{30.06}{0.04}{2}
\resultdef{split2/jeep_posefix_C_bases-S2-nobuf}{mid_ssim}{0.877}{0.001}{2}
\resultdef{split2/jeep_posefix_C_bases-S2-nobuf}{n_dynamic}{15978}{3441}{2}
\resultdef{split2/jeep_posefix_C_bases-S2-nobuf}{n_static}{93800}{121}{2}
\resultdef{split2/jeep_posefix_C_bases-S2-nobuf}{psnr}{30.70}{0.01}{2}
\resultdef{split2/jeep_posefix_C_bases-S2-nobuf}{ssim}{0.883}{0.000}{2}
\resultdef{split2/jeep_posefix_C_bases-S2-nobuf}{tides_auc_g2s}{0.639}{}{1}
\resultdef{split2/jeep_posefix_C_bases-S2-nobuf}{tides_auc_s2g}{0.926}{}{1}
\resultdef{split2/jeep_posefix_C_bases-S2-nobuf}{tides_f1}{0.671}{}{1}
\resultdef{split2/jeep_posefix_C_bases-S2-nobuf}{tides_f1_off}{0.657}{}{1}
\resultdef{split2/jeep_posefix_C_bases-S2-nobuf}{tides_f1_on}{0.685}{}{1}
\resultdef{split2/jeep_posefix_C_bases-S2-nobuf}{tides_lnn}{0.301}{}{1}
\resultdef{split2/jeep_posefix_C_bases-S2-nobuf}{tides_ratio}{0.53}{}{1}
\resultdef{split2/jeep_posefix_C_bases-S2-nobuf}{train_minutes}{130}{110}{2}
\resultdef{split2/jeep_posefix_D_bases-S2-ctrl}{iter_ms_p50}{100}{0}{2}
\resultdef{split2/jeep_posefix_D_bases-S2-ctrl}{iter_ms_p95}{178}{1}{2}
\resultdef{split2/jeep_posefix_D_bases-S2-ctrl}{lpips}{0.085}{0.001}{2}
\resultdef{split2/jeep_posefix_D_bases-S2-ctrl}{mask_lpips}{0.192}{0.004}{2}
\resultdef{split2/jeep_posefix_D_bases-S2-ctrl}{mask_psnr}{22.27}{0.16}{2}
\resultdef{split2/jeep_posefix_D_bases-S2-ctrl}{mask_ssim}{0.631}{0.011}{2}
\resultdef{split2/jeep_posefix_D_bases-S2-ctrl}{mid_lpips}{0.102}{0.001}{2}
\resultdef{split2/jeep_posefix_D_bases-S2-ctrl}{mid_mask_lpips}{0.232}{0.002}{2}
\resultdef{split2/jeep_posefix_D_bases-S2-ctrl}{mid_mask_psnr}{20.98}{0.12}{2}
\resultdef{split2/jeep_posefix_D_bases-S2-ctrl}{mid_mask_ssim}{0.591}{0.011}{2}
\resultdef{split2/jeep_posefix_D_bases-S2-ctrl}{mid_psnr}{25.76}{0.10}{2}
\resultdef{split2/jeep_posefix_D_bases-S2-ctrl}{mid_ssim}{0.833}{0.003}{2}
\resultdef{split2/jeep_posefix_D_bases-S2-ctrl}{n_dynamic}{34638}{8589}{2}
\resultdef{split2/jeep_posefix_D_bases-S2-ctrl}{n_static}{87698}{2459}{2}
\resultdef{split2/jeep_posefix_D_bases-S2-ctrl}{psnr}{27.20}{0.12}{2}
\resultdef{split2/jeep_posefix_D_bases-S2-ctrl}{ssim}{0.848}{0.003}{2}
\resultdef{split2/jeep_posefix_D_bases-S2-ctrl}{train_minutes}{48}{0}{2}
\resultdef{split2/jeep_posefix_D_bases-S2-gateU}{iter_ms_p50}{99}{1}{2}
\resultdef{split2/jeep_posefix_D_bases-S2-gateU}{iter_ms_p95}{174}{2}{2}
\resultdef{split2/jeep_posefix_D_bases-S2-gateU}{lpips}{0.084}{0.003}{2}
\resultdef{split2/jeep_posefix_D_bases-S2-gateU}{mask_lpips}{0.190}{0.007}{2}
\resultdef{split2/jeep_posefix_D_bases-S2-gateU}{mask_psnr}{22.34}{0.14}{2}
\resultdef{split2/jeep_posefix_D_bases-S2-gateU}{mask_ssim}{0.631}{0.001}{2}
\resultdef{split2/jeep_posefix_D_bases-S2-gateU}{mid_lpips}{0.099}{0.003}{2}
\resultdef{split2/jeep_posefix_D_bases-S2-gateU}{mid_mask_lpips}{0.227}{0.011}{2}
\resultdef{split2/jeep_posefix_D_bases-S2-gateU}{mid_mask_psnr}{21.00}{0.10}{2}
\resultdef{split2/jeep_posefix_D_bases-S2-gateU}{mid_mask_ssim}{0.588}{0.001}{2}
\resultdef{split2/jeep_posefix_D_bases-S2-gateU}{mid_psnr}{25.75}{0.07}{2}
\resultdef{split2/jeep_posefix_D_bases-S2-gateU}{mid_ssim}{0.832}{0.000}{2}
\resultdef{split2/jeep_posefix_D_bases-S2-gateU}{n_dynamic}{31351}{2249}{2}
\resultdef{split2/jeep_posefix_D_bases-S2-gateU}{n_static}{86940}{2261}{2}
\resultdef{split2/jeep_posefix_D_bases-S2-gateU}{psnr}{27.18}{0.10}{2}
\resultdef{split2/jeep_posefix_D_bases-S2-gateU}{ssim}{0.847}{0.000}{2}
\resultdef{split2/jeep_posefix_D_bases-S2-gateU}{train_minutes}{48}{1}{2}
\resultdef{split2/jeep_posefix_D_bases-S2-nobuf}{iter_ms_p50}{94}{0}{2}
\resultdef{split2/jeep_posefix_D_bases-S2-nobuf}{iter_ms_p95}{174}{1}{2}
\resultdef{split2/jeep_posefix_D_bases-S2-nobuf}{lpips}{0.088}{0.002}{2}
\resultdef{split2/jeep_posefix_D_bases-S2-nobuf}{mask_lpips}{0.197}{0.006}{2}
\resultdef{split2/jeep_posefix_D_bases-S2-nobuf}{mask_psnr}{22.40}{0.07}{2}
\resultdef{split2/jeep_posefix_D_bases-S2-nobuf}{mask_ssim}{0.640}{0.001}{2}
\resultdef{split2/jeep_posefix_D_bases-S2-nobuf}{mid_lpips}{0.105}{0.002}{2}
\resultdef{split2/jeep_posefix_D_bases-S2-nobuf}{mid_mask_lpips}{0.239}{0.003}{2}
\resultdef{split2/jeep_posefix_D_bases-S2-nobuf}{mid_mask_psnr}{21.07}{0.09}{2}
\resultdef{split2/jeep_posefix_D_bases-S2-nobuf}{mid_mask_ssim}{0.598}{0.002}{2}
\resultdef{split2/jeep_posefix_D_bases-S2-nobuf}{mid_psnr}{25.76}{0.16}{2}
\resultdef{split2/jeep_posefix_D_bases-S2-nobuf}{mid_ssim}{0.833}{0.001}{2}
\resultdef{split2/jeep_posefix_D_bases-S2-nobuf}{n_dynamic}{16887}{1085}{2}
\resultdef{split2/jeep_posefix_D_bases-S2-nobuf}{n_static}{104270}{309}{2}
\resultdef{split2/jeep_posefix_D_bases-S2-nobuf}{psnr}{27.23}{0.09}{2}
\resultdef{split2/jeep_posefix_D_bases-S2-nobuf}{ssim}{0.848}{0.000}{2}
\resultdef{split2/jeep_posefix_D_bases-S2-nobuf}{train_minutes}{46}{0}{2}
\resultdef{splitmask/bird_C_splitmask-none}{iter_ms_p50}{436}{}{1}
\resultdef{splitmask/bird_C_splitmask-none}{iter_ms_p95}{838}{}{1}
\resultdef{splitmask/bird_C_splitmask-none}{lpips}{0.061}{}{1}
\resultdef{splitmask/bird_C_splitmask-none}{mask_lpips}{0.129}{}{1}
\resultdef{splitmask/bird_C_splitmask-none}{mask_psnr}{25.48}{}{1}
\resultdef{splitmask/bird_C_splitmask-none}{mask_ssim}{0.732}{}{1}
\resultdef{splitmask/bird_C_splitmask-none}{mid_lpips}{0.070}{}{1}
\resultdef{splitmask/bird_C_splitmask-none}{mid_mask_lpips}{0.152}{}{1}
\resultdef{splitmask/bird_C_splitmask-none}{mid_mask_psnr}{24.25}{}{1}
\resultdef{splitmask/bird_C_splitmask-none}{mid_mask_ssim}{0.707}{}{1}
\resultdef{splitmask/bird_C_splitmask-none}{mid_psnr}{31.37}{}{1}
\resultdef{splitmask/bird_C_splitmask-none}{mid_ssim}{0.892}{}{1}
\resultdef{splitmask/bird_C_splitmask-none}{n_dynamic}{51667}{}{1}
\resultdef{splitmask/bird_C_splitmask-none}{n_static}{89566}{}{1}
\resultdef{splitmask/bird_C_splitmask-none}{psnr}{32.29}{}{1}
\resultdef{splitmask/bird_C_splitmask-none}{sensor_c_neg}{0.104}{}{1}
\resultdef{splitmask/bird_C_splitmask-none}{sensor_c_pos}{0.102}{}{1}
\resultdef{splitmask/bird_C_splitmask-none}{sensor_warp_max_dev}{0.256}{}{1}
\resultdef{splitmask/bird_C_splitmask-none}{ssim}{0.896}{}{1}
\resultdef{splitmask/bird_C_splitmask-none}{train_minutes}{217}{}{1}
\resultdef{splitmask/sunflower_C_splitmask-none}{iter_ms_p50}{553}{}{1}
\resultdef{splitmask/sunflower_C_splitmask-none}{iter_ms_p95}{885}{}{1}
\resultdef{splitmask/sunflower_C_splitmask-none}{lpips}{0.043}{}{1}
\resultdef{splitmask/sunflower_C_splitmask-none}{mask_lpips}{0.068}{}{1}
\resultdef{splitmask/sunflower_C_splitmask-none}{mask_psnr}{24.41}{}{1}
\resultdef{splitmask/sunflower_C_splitmask-none}{mask_ssim}{0.770}{}{1}
\resultdef{splitmask/sunflower_C_splitmask-none}{mid_lpips}{0.051}{}{1}
\resultdef{splitmask/sunflower_C_splitmask-none}{mid_mask_lpips}{0.089}{}{1}
\resultdef{splitmask/sunflower_C_splitmask-none}{mid_mask_psnr}{22.90}{}{1}
\resultdef{splitmask/sunflower_C_splitmask-none}{mid_mask_ssim}{0.743}{}{1}
\resultdef{splitmask/sunflower_C_splitmask-none}{mid_psnr}{29.66}{}{1}
\resultdef{splitmask/sunflower_C_splitmask-none}{mid_ssim}{0.891}{}{1}
\resultdef{splitmask/sunflower_C_splitmask-none}{n_dynamic}{13742}{}{1}
\resultdef{splitmask/sunflower_C_splitmask-none}{n_static}{126294}{}{1}
\resultdef{splitmask/sunflower_C_splitmask-none}{psnr}{30.49}{}{1}
\resultdef{splitmask/sunflower_C_splitmask-none}{sensor_c_neg}{0.115}{}{1}
\resultdef{splitmask/sunflower_C_splitmask-none}{sensor_c_pos}{0.115}{}{1}
\resultdef{splitmask/sunflower_C_splitmask-none}{sensor_warp_max_dev}{0.239}{}{1}
\resultdef{splitmask/sunflower_C_splitmask-none}{ssim}{0.895}{}{1}
\resultdef{splitmask/sunflower_C_splitmask-none}{train_minutes}{253}{}{1}
\resultdef{staticq/bird_D_staticq_G9a}{iter_ms_p50}{179}{}{1}
\resultdef{staticq/bird_D_staticq_G9a}{iter_ms_p95}{221}{}{1}
\resultdef{staticq/bird_D_staticq_G9a}{lpips}{0.091}{}{1}
\resultdef{staticq/bird_D_staticq_G9a}{mask_lpips}{0.191}{}{1}
\resultdef{staticq/bird_D_staticq_G9a}{mask_psnr}{23.29}{}{1}
\resultdef{staticq/bird_D_staticq_G9a}{mask_ssim}{0.680}{}{1}
\resultdef{staticq/bird_D_staticq_G9a}{mid_lpips}{0.110}{}{1}
\resultdef{staticq/bird_D_staticq_G9a}{mid_mask_lpips}{0.220}{}{1}
\resultdef{staticq/bird_D_staticq_G9a}{mid_mask_psnr}{23.25}{}{1}
\resultdef{staticq/bird_D_staticq_G9a}{mid_mask_ssim}{0.688}{}{1}
\resultdef{staticq/bird_D_staticq_G9a}{mid_psnr}{29.18}{}{1}
\resultdef{staticq/bird_D_staticq_G9a}{mid_ssim}{0.869}{}{1}
\resultdef{staticq/bird_D_staticq_G9a}{n_dynamic}{95968}{}{1}
\resultdef{staticq/bird_D_staticq_G9a}{n_static}{81663}{}{1}
\resultdef{staticq/bird_D_staticq_G9a}{psnr}{29.87}{}{1}
\resultdef{staticq/bird_D_staticq_G9a}{sensor_c_neg}{0.097}{}{1}
\resultdef{staticq/bird_D_staticq_G9a}{sensor_c_pos}{0.096}{}{1}
\resultdef{staticq/bird_D_staticq_G9a}{sensor_warp_max_dev}{0.297}{}{1}
\resultdef{staticq/bird_D_staticq_G9a}{ssim}{0.875}{}{1}
\resultdef{staticq/bird_D_staticq_G9a}{train_minutes}{79}{}{1}
\resultdef{staticq/bird_D_staticq_G9b}{iter_ms_p50}{168}{}{1}
\resultdef{staticq/bird_D_staticq_G9b}{iter_ms_p95}{207}{}{1}
\resultdef{staticq/bird_D_staticq_G9b}{lpips}{0.092}{}{1}
\resultdef{staticq/bird_D_staticq_G9b}{mask_lpips}{0.193}{}{1}
\resultdef{staticq/bird_D_staticq_G9b}{mask_psnr}{23.16}{}{1}
\resultdef{staticq/bird_D_staticq_G9b}{mask_ssim}{0.677}{}{1}
\resultdef{staticq/bird_D_staticq_G9b}{mid_lpips}{0.112}{}{1}
\resultdef{staticq/bird_D_staticq_G9b}{mid_mask_lpips}{0.224}{}{1}
\resultdef{staticq/bird_D_staticq_G9b}{mid_mask_psnr}{23.17}{}{1}
\resultdef{staticq/bird_D_staticq_G9b}{mid_mask_ssim}{0.682}{}{1}
\resultdef{staticq/bird_D_staticq_G9b}{mid_psnr}{29.18}{}{1}
\resultdef{staticq/bird_D_staticq_G9b}{mid_ssim}{0.865}{}{1}
\resultdef{staticq/bird_D_staticq_G9b}{n_dynamic}{79491}{}{1}
\resultdef{staticq/bird_D_staticq_G9b}{n_static}{116899}{}{1}
\resultdef{staticq/bird_D_staticq_G9b}{psnr}{29.85}{}{1}
\resultdef{staticq/bird_D_staticq_G9b}{sensor_c_neg}{0.097}{}{1}
\resultdef{staticq/bird_D_staticq_G9b}{sensor_c_pos}{0.096}{}{1}
\resultdef{staticq/bird_D_staticq_G9b}{sensor_warp_max_dev}{0.299}{}{1}
\resultdef{staticq/bird_D_staticq_G9b}{ssim}{0.873}{}{1}
\resultdef{staticq/bird_D_staticq_G9b}{train_minutes}{74}{}{1}
\resultdef{staticq/bird_D_staticq_ctrl}{iter_ms_p50}{221}{}{1}
\resultdef{staticq/bird_D_staticq_ctrl}{iter_ms_p95}{268}{}{1}
\resultdef{staticq/bird_D_staticq_ctrl}{lpips}{0.096}{}{1}
\resultdef{staticq/bird_D_staticq_ctrl}{mask_lpips}{0.195}{}{1}
\resultdef{staticq/bird_D_staticq_ctrl}{mask_psnr}{23.33}{}{1}
\resultdef{staticq/bird_D_staticq_ctrl}{mask_ssim}{0.681}{}{1}
\resultdef{staticq/bird_D_staticq_ctrl}{mid_lpips}{0.114}{}{1}
\resultdef{staticq/bird_D_staticq_ctrl}{mid_mask_lpips}{0.225}{}{1}
\resultdef{staticq/bird_D_staticq_ctrl}{mid_mask_psnr}{23.49}{}{1}
\resultdef{staticq/bird_D_staticq_ctrl}{mid_mask_ssim}{0.691}{}{1}
\resultdef{staticq/bird_D_staticq_ctrl}{mid_psnr}{29.28}{}{1}
\resultdef{staticq/bird_D_staticq_ctrl}{mid_ssim}{0.867}{}{1}
\resultdef{staticq/bird_D_staticq_ctrl}{n_dynamic}{61714}{}{1}
\resultdef{staticq/bird_D_staticq_ctrl}{n_static}{111985}{}{1}
\resultdef{staticq/bird_D_staticq_ctrl}{psnr}{29.78}{}{1}
\resultdef{staticq/bird_D_staticq_ctrl}{sensor_c_neg}{0.097}{}{1}
\resultdef{staticq/bird_D_staticq_ctrl}{sensor_c_pos}{0.095}{}{1}
\resultdef{staticq/bird_D_staticq_ctrl}{sensor_warp_max_dev}{0.299}{}{1}
\resultdef{staticq/bird_D_staticq_ctrl}{ssim}{0.873}{}{1}
\resultdef{staticq/bird_D_staticq_ctrl}{train_minutes}{97}{}{1}
\resultdef{staticq/excavator_C_staticq_ASDZ}{iter_ms_p50}{241}{}{1}
\resultdef{staticq/excavator_C_staticq_ASDZ}{iter_ms_p95}{277}{}{1}
\resultdef{staticq/excavator_C_staticq_ASDZ}{lpips}{0.071}{}{1}
\resultdef{staticq/excavator_C_staticq_ASDZ}{mask_lpips}{0.102}{}{1}
\resultdef{staticq/excavator_C_staticq_ASDZ}{mask_psnr}{26.98}{}{1}
\resultdef{staticq/excavator_C_staticq_ASDZ}{mask_ssim}{0.812}{}{1}
\resultdef{staticq/excavator_C_staticq_ASDZ}{mid_lpips}{0.082}{}{1}
\resultdef{staticq/excavator_C_staticq_ASDZ}{mid_mask_lpips}{0.121}{}{1}
\resultdef{staticq/excavator_C_staticq_ASDZ}{mid_mask_psnr}{25.60}{}{1}
\resultdef{staticq/excavator_C_staticq_ASDZ}{mid_mask_ssim}{0.790}{}{1}
\resultdef{staticq/excavator_C_staticq_ASDZ}{mid_psnr}{30.93}{}{1}
\resultdef{staticq/excavator_C_staticq_ASDZ}{mid_ssim}{0.916}{}{1}
\resultdef{staticq/excavator_C_staticq_ASDZ}{n_dynamic}{56235}{}{1}
\resultdef{staticq/excavator_C_staticq_ASDZ}{n_static}{38710}{}{1}
\resultdef{staticq/excavator_C_staticq_ASDZ}{psnr}{32.16}{}{1}
\resultdef{staticq/excavator_C_staticq_ASDZ}{sensor_c_neg}{0.128}{}{1}
\resultdef{staticq/excavator_C_staticq_ASDZ}{sensor_c_pos}{0.124}{}{1}
\resultdef{staticq/excavator_C_staticq_ASDZ}{sensor_warp_max_dev}{0.253}{}{1}
\resultdef{staticq/excavator_C_staticq_ASDZ}{ssim}{0.922}{}{1}
\resultdef{staticq/excavator_C_staticq_ASDZ}{train_minutes}{104}{}{1}
\resultdef{staticq/excavator_C_staticq_NB}{iter_ms_p50}{292}{}{1}
\resultdef{staticq/excavator_C_staticq_NB}{iter_ms_p95}{343}{}{1}
\resultdef{staticq/excavator_C_staticq_NB}{lpips}{0.074}{}{1}
\resultdef{staticq/excavator_C_staticq_NB}{mask_lpips}{0.105}{}{1}
\resultdef{staticq/excavator_C_staticq_NB}{mask_psnr}{26.82}{}{1}
\resultdef{staticq/excavator_C_staticq_NB}{mask_ssim}{0.812}{}{1}
\resultdef{staticq/excavator_C_staticq_NB}{mid_lpips}{0.084}{}{1}
\resultdef{staticq/excavator_C_staticq_NB}{mid_mask_lpips}{0.121}{}{1}
\resultdef{staticq/excavator_C_staticq_NB}{mid_mask_psnr}{25.81}{}{1}
\resultdef{staticq/excavator_C_staticq_NB}{mid_mask_ssim}{0.795}{}{1}
\resultdef{staticq/excavator_C_staticq_NB}{mid_psnr}{31.10}{}{1}
\resultdef{staticq/excavator_C_staticq_NB}{mid_ssim}{0.917}{}{1}
\resultdef{staticq/excavator_C_staticq_NB}{n_dynamic}{16111}{}{1}
\resultdef{staticq/excavator_C_staticq_NB}{n_static}{74896}{}{1}
\resultdef{staticq/excavator_C_staticq_NB}{psnr}{31.97}{}{1}
\resultdef{staticq/excavator_C_staticq_NB}{sensor_c_neg}{0.129}{}{1}
\resultdef{staticq/excavator_C_staticq_NB}{sensor_c_pos}{0.124}{}{1}
\resultdef{staticq/excavator_C_staticq_NB}{sensor_warp_max_dev}{0.253}{}{1}
\resultdef{staticq/excavator_C_staticq_NB}{ssim}{0.921}{}{1}
\resultdef{staticq/excavator_C_staticq_NB}{train_minutes}{127}{}{1}
\resultdef{staticq/excavator_C_staticq_NBP2}{iter_ms_p50}{305}{}{1}
\resultdef{staticq/excavator_C_staticq_NBP2}{iter_ms_p95}{374}{}{1}
\resultdef{staticq/excavator_C_staticq_NBP2}{lpips}{0.063}{}{1}
\resultdef{staticq/excavator_C_staticq_NBP2}{mask_lpips}{0.092}{}{1}
\resultdef{staticq/excavator_C_staticq_NBP2}{mask_psnr}{27.01}{}{1}
\resultdef{staticq/excavator_C_staticq_NBP2}{mask_ssim}{0.813}{}{1}
\resultdef{staticq/excavator_C_staticq_NBP2}{mid_lpips}{0.076}{}{1}
\resultdef{staticq/excavator_C_staticq_NBP2}{mid_mask_lpips}{0.112}{}{1}
\resultdef{staticq/excavator_C_staticq_NBP2}{mid_mask_psnr}{25.80}{}{1}
\resultdef{staticq/excavator_C_staticq_NBP2}{mid_mask_ssim}{0.793}{}{1}
\resultdef{staticq/excavator_C_staticq_NBP2}{mid_psnr}{31.06}{}{1}
\resultdef{staticq/excavator_C_staticq_NBP2}{mid_ssim}{0.916}{}{1}
\resultdef{staticq/excavator_C_staticq_NBP2}{n_dynamic}{16615}{}{1}
\resultdef{staticq/excavator_C_staticq_NBP2}{n_static}{76991}{}{1}
\resultdef{staticq/excavator_C_staticq_NBP2}{psnr}{32.18}{}{1}
\resultdef{staticq/excavator_C_staticq_NBP2}{sensor_c_neg}{0.128}{}{1}
\resultdef{staticq/excavator_C_staticq_NBP2}{sensor_c_pos}{0.124}{}{1}
\resultdef{staticq/excavator_C_staticq_NBP2}{sensor_warp_max_dev}{0.253}{}{1}
\resultdef{staticq/excavator_C_staticq_NBP2}{ssim}{0.922}{}{1}
\resultdef{staticq/excavator_C_staticq_NBP2}{train_minutes}{132}{}{1}
\resultdef{staticq/excavator_C_staticq_NBP2h}{iter_ms_p50}{302}{}{1}
\resultdef{staticq/excavator_C_staticq_NBP2h}{iter_ms_p95}{373}{}{1}
\resultdef{staticq/excavator_C_staticq_NBP2h}{lpips}{0.064}{}{1}
\resultdef{staticq/excavator_C_staticq_NBP2h}{mask_lpips}{0.093}{}{1}
\resultdef{staticq/excavator_C_staticq_NBP2h}{mask_psnr}{27.10}{}{1}
\resultdef{staticq/excavator_C_staticq_NBP2h}{mask_ssim}{0.814}{}{1}
\resultdef{staticq/excavator_C_staticq_NBP2h}{mid_lpips}{0.076}{}{1}
\resultdef{staticq/excavator_C_staticq_NBP2h}{mid_mask_lpips}{0.113}{}{1}
\resultdef{staticq/excavator_C_staticq_NBP2h}{mid_mask_psnr}{25.82}{}{1}
\resultdef{staticq/excavator_C_staticq_NBP2h}{mid_mask_ssim}{0.795}{}{1}
\resultdef{staticq/excavator_C_staticq_NBP2h}{mid_psnr}{31.13}{}{1}
\resultdef{staticq/excavator_C_staticq_NBP2h}{mid_ssim}{0.916}{}{1}
\resultdef{staticq/excavator_C_staticq_NBP2h}{n_dynamic}{18673}{}{1}
\resultdef{staticq/excavator_C_staticq_NBP2h}{n_static}{74719}{}{1}
\resultdef{staticq/excavator_C_staticq_NBP2h}{psnr}{32.29}{}{1}
\resultdef{staticq/excavator_C_staticq_NBP2h}{sensor_c_neg}{0.129}{}{1}
\resultdef{staticq/excavator_C_staticq_NBP2h}{sensor_c_pos}{0.125}{}{1}
\resultdef{staticq/excavator_C_staticq_NBP2h}{sensor_warp_max_dev}{0.252}{}{1}
\resultdef{staticq/excavator_C_staticq_NBP2h}{ssim}{0.922}{}{1}
\resultdef{staticq/excavator_C_staticq_NBP2h}{train_minutes}{131}{}{1}
\resultdef{staticq/excavator_C_staticq_NR}{iter_ms_p50}{278}{}{1}
\resultdef{staticq/excavator_C_staticq_NR}{iter_ms_p95}{322}{}{1}
\resultdef{staticq/excavator_C_staticq_NR}{lpips}{0.073}{}{1}
\resultdef{staticq/excavator_C_staticq_NR}{mask_lpips}{0.102}{}{1}
\resultdef{staticq/excavator_C_staticq_NR}{mask_psnr}{27.16}{}{1}
\resultdef{staticq/excavator_C_staticq_NR}{mask_ssim}{0.812}{}{1}
\resultdef{staticq/excavator_C_staticq_NR}{mid_lpips}{0.085}{}{1}
\resultdef{staticq/excavator_C_staticq_NR}{mid_mask_lpips}{0.120}{}{1}
\resultdef{staticq/excavator_C_staticq_NR}{mid_mask_psnr}{26.05}{}{1}
\resultdef{staticq/excavator_C_staticq_NR}{mid_mask_ssim}{0.791}{}{1}
\resultdef{staticq/excavator_C_staticq_NR}{mid_psnr}{31.24}{}{1}
\resultdef{staticq/excavator_C_staticq_NR}{mid_ssim}{0.912}{}{1}
\resultdef{staticq/excavator_C_staticq_NR}{n_dynamic}{31146}{}{1}
\resultdef{staticq/excavator_C_staticq_NR}{n_static}{60917}{}{1}
\resultdef{staticq/excavator_C_staticq_NR}{psnr}{32.26}{}{1}
\resultdef{staticq/excavator_C_staticq_NR}{sensor_c_neg}{0.130}{}{1}
\resultdef{staticq/excavator_C_staticq_NR}{sensor_c_pos}{0.125}{}{1}
\resultdef{staticq/excavator_C_staticq_NR}{sensor_warp_max_dev}{0.249}{}{1}
\resultdef{staticq/excavator_C_staticq_NR}{ssim}{0.919}{}{1}
\resultdef{staticq/excavator_C_staticq_NR}{train_minutes}{120}{}{1}
\resultdef{staticq/excavator_C_staticq_SD2NR}{iter_ms_p50}{258}{}{1}
\resultdef{staticq/excavator_C_staticq_SD2NR}{iter_ms_p95}{299}{}{1}
\resultdef{staticq/excavator_C_staticq_SD2NR}{lpips}{0.089}{}{1}
\resultdef{staticq/excavator_C_staticq_SD2NR}{mask_lpips}{0.120}{}{1}
\resultdef{staticq/excavator_C_staticq_SD2NR}{mask_psnr}{26.02}{}{1}
\resultdef{staticq/excavator_C_staticq_SD2NR}{mask_ssim}{0.793}{}{1}
\resultdef{staticq/excavator_C_staticq_SD2NR}{mid_lpips}{0.099}{}{1}
\resultdef{staticq/excavator_C_staticq_SD2NR}{mid_mask_lpips}{0.128}{}{1}
\resultdef{staticq/excavator_C_staticq_SD2NR}{mid_mask_psnr}{25.20}{}{1}
\resultdef{staticq/excavator_C_staticq_SD2NR}{mid_mask_ssim}{0.777}{}{1}
\resultdef{staticq/excavator_C_staticq_SD2NR}{mid_psnr}{30.02}{}{1}
\resultdef{staticq/excavator_C_staticq_SD2NR}{mid_ssim}{0.903}{}{1}
\resultdef{staticq/excavator_C_staticq_SD2NR}{n_dynamic}{30782}{}{1}
\resultdef{staticq/excavator_C_staticq_SD2NR}{n_static}{440978}{}{1}
\resultdef{staticq/excavator_C_staticq_SD2NR}{psnr}{30.77}{}{1}
\resultdef{staticq/excavator_C_staticq_SD2NR}{sensor_c_neg}{0.128}{}{1}
\resultdef{staticq/excavator_C_staticq_SD2NR}{sensor_c_pos}{0.123}{}{1}
\resultdef{staticq/excavator_C_staticq_SD2NR}{sensor_warp_max_dev}{0.272}{}{1}
\resultdef{staticq/excavator_C_staticq_SD2NR}{ssim}{0.909}{}{1}
\resultdef{staticq/excavator_C_staticq_SD2NR}{train_minutes}{111}{}{1}
\resultdef{staticq/excavator_C_staticq_SD4}{iter_ms_p50}{310}{}{1}
\resultdef{staticq/excavator_C_staticq_SD4}{iter_ms_p95}{358}{}{1}
\resultdef{staticq/excavator_C_staticq_SD4}{lpips}{0.074}{}{1}
\resultdef{staticq/excavator_C_staticq_SD4}{mask_lpips}{0.104}{}{1}
\resultdef{staticq/excavator_C_staticq_SD4}{mask_psnr}{26.99}{}{1}
\resultdef{staticq/excavator_C_staticq_SD4}{mask_ssim}{0.811}{}{1}
\resultdef{staticq/excavator_C_staticq_SD4}{mid_lpips}{0.086}{}{1}
\resultdef{staticq/excavator_C_staticq_SD4}{mid_mask_lpips}{0.119}{}{1}
\resultdef{staticq/excavator_C_staticq_SD4}{mid_mask_psnr}{25.95}{}{1}
\resultdef{staticq/excavator_C_staticq_SD4}{mid_mask_ssim}{0.793}{}{1}
\resultdef{staticq/excavator_C_staticq_SD4}{mid_psnr}{31.11}{}{1}
\resultdef{staticq/excavator_C_staticq_SD4}{mid_ssim}{0.913}{}{1}
\resultdef{staticq/excavator_C_staticq_SD4}{n_dynamic}{26915}{}{1}
\resultdef{staticq/excavator_C_staticq_SD4}{n_static}{131291}{}{1}
\resultdef{staticq/excavator_C_staticq_SD4}{psnr}{32.07}{}{1}
\resultdef{staticq/excavator_C_staticq_SD4}{sensor_c_neg}{0.130}{}{1}
\resultdef{staticq/excavator_C_staticq_SD4}{sensor_c_pos}{0.125}{}{1}
\resultdef{staticq/excavator_C_staticq_SD4}{sensor_warp_max_dev}{0.251}{}{1}
\resultdef{staticq/excavator_C_staticq_SD4}{ssim}{0.919}{}{1}
\resultdef{staticq/excavator_C_staticq_SD4}{train_minutes}{134}{}{1}
\resultdef{staticq/excavator_C_staticq_ctrl}{iter_ms_p50}{293}{}{1}
\resultdef{staticq/excavator_C_staticq_ctrl}{iter_ms_p95}{339}{}{1}
\resultdef{staticq/excavator_C_staticq_ctrl}{lpips}{0.072}{}{1}
\resultdef{staticq/excavator_C_staticq_ctrl}{mask_lpips}{0.103}{}{1}
\resultdef{staticq/excavator_C_staticq_ctrl}{mask_psnr}{26.93}{}{1}
\resultdef{staticq/excavator_C_staticq_ctrl}{mask_ssim}{0.807}{}{1}
\resultdef{staticq/excavator_C_staticq_ctrl}{mid_lpips}{0.084}{}{1}
\resultdef{staticq/excavator_C_staticq_ctrl}{mid_mask_lpips}{0.122}{}{1}
\resultdef{staticq/excavator_C_staticq_ctrl}{mid_mask_psnr}{25.74}{}{1}
\resultdef{staticq/excavator_C_staticq_ctrl}{mid_mask_ssim}{0.784}{}{1}
\resultdef{staticq/excavator_C_staticq_ctrl}{mid_psnr}{30.99}{}{1}
\resultdef{staticq/excavator_C_staticq_ctrl}{mid_ssim}{0.911}{}{1}
\resultdef{staticq/excavator_C_staticq_ctrl}{n_dynamic}{37914}{}{1}
\resultdef{staticq/excavator_C_staticq_ctrl}{n_static}{50873}{}{1}
\resultdef{staticq/excavator_C_staticq_ctrl}{psnr}{32.06}{}{1}
\resultdef{staticq/excavator_C_staticq_ctrl}{sensor_c_neg}{0.130}{}{1}
\resultdef{staticq/excavator_C_staticq_ctrl}{sensor_c_pos}{0.126}{}{1}
\resultdef{staticq/excavator_C_staticq_ctrl}{sensor_warp_max_dev}{0.249}{}{1}
\resultdef{staticq/excavator_C_staticq_ctrl}{ssim}{0.918}{}{1}
\resultdef{staticq/excavator_C_staticq_ctrl}{train_minutes}{127}{}{1}
\resultdef{staticq/excavator_D_staticq_ASDZ}{iter_ms_p50}{228}{}{1}
\resultdef{staticq/excavator_D_staticq_ASDZ}{iter_ms_p95}{262}{}{1}
\resultdef{staticq/excavator_D_staticq_ASDZ}{lpips}{0.104}{}{1}
\resultdef{staticq/excavator_D_staticq_ASDZ}{mask_lpips}{0.151}{}{1}
\resultdef{staticq/excavator_D_staticq_ASDZ}{mask_psnr}{24.01}{}{1}
\resultdef{staticq/excavator_D_staticq_ASDZ}{mask_ssim}{0.758}{}{1}
\resultdef{staticq/excavator_D_staticq_ASDZ}{mid_lpips}{0.128}{}{1}
\resultdef{staticq/excavator_D_staticq_ASDZ}{mid_mask_lpips}{0.184}{}{1}
\resultdef{staticq/excavator_D_staticq_ASDZ}{mid_mask_psnr}{22.78}{}{1}
\resultdef{staticq/excavator_D_staticq_ASDZ}{mid_mask_ssim}{0.737}{}{1}
\resultdef{staticq/excavator_D_staticq_ASDZ}{mid_psnr}{27.85}{}{1}
\resultdef{staticq/excavator_D_staticq_ASDZ}{mid_ssim}{0.891}{}{1}
\resultdef{staticq/excavator_D_staticq_ASDZ}{n_dynamic}{26105}{}{1}
\resultdef{staticq/excavator_D_staticq_ASDZ}{n_static}{72932}{}{1}
\resultdef{staticq/excavator_D_staticq_ASDZ}{psnr}{29.20}{}{1}
\resultdef{staticq/excavator_D_staticq_ASDZ}{sensor_c_neg}{0.118}{}{1}
\resultdef{staticq/excavator_D_staticq_ASDZ}{sensor_c_pos}{0.114}{}{1}
\resultdef{staticq/excavator_D_staticq_ASDZ}{sensor_warp_max_dev}{0.287}{}{1}
\resultdef{staticq/excavator_D_staticq_ASDZ}{ssim}{0.901}{}{1}
\resultdef{staticq/excavator_D_staticq_ASDZ}{train_minutes}{98}{}{1}
\resultdef{staticq/excavator_D_staticq_G9a}{iter_ms_p50}{236}{}{1}
\resultdef{staticq/excavator_D_staticq_G9a}{iter_ms_p95}{275}{}{1}
\resultdef{staticq/excavator_D_staticq_G9a}{lpips}{0.102}{}{1}
\resultdef{staticq/excavator_D_staticq_G9a}{mask_lpips}{0.147}{}{1}
\resultdef{staticq/excavator_D_staticq_G9a}{mask_psnr}{24.43}{}{1}
\resultdef{staticq/excavator_D_staticq_G9a}{mask_ssim}{0.764}{}{1}
\resultdef{staticq/excavator_D_staticq_G9a}{mid_lpips}{0.130}{}{1}
\resultdef{staticq/excavator_D_staticq_G9a}{mid_mask_lpips}{0.185}{}{1}
\resultdef{staticq/excavator_D_staticq_G9a}{mid_mask_psnr}{22.86}{}{1}
\resultdef{staticq/excavator_D_staticq_G9a}{mid_mask_ssim}{0.740}{}{1}
\resultdef{staticq/excavator_D_staticq_G9a}{mid_psnr}{28.04}{}{1}
\resultdef{staticq/excavator_D_staticq_G9a}{mid_ssim}{0.889}{}{1}
\resultdef{staticq/excavator_D_staticq_G9a}{n_dynamic}{26516}{}{1}
\resultdef{staticq/excavator_D_staticq_G9a}{n_static}{64548}{}{1}
\resultdef{staticq/excavator_D_staticq_G9a}{psnr}{29.62}{}{1}
\resultdef{staticq/excavator_D_staticq_G9a}{sensor_c_neg}{0.121}{}{1}
\resultdef{staticq/excavator_D_staticq_G9a}{sensor_c_pos}{0.117}{}{1}
\resultdef{staticq/excavator_D_staticq_G9a}{sensor_warp_max_dev}{0.278}{}{1}
\resultdef{staticq/excavator_D_staticq_G9a}{ssim}{0.901}{}{1}
\resultdef{staticq/excavator_D_staticq_G9a}{train_minutes}{102}{}{1}
\resultdef{staticq/excavator_D_staticq_G9b}{iter_ms_p50}{227}{}{1}
\resultdef{staticq/excavator_D_staticq_G9b}{iter_ms_p95}{265}{}{1}
\resultdef{staticq/excavator_D_staticq_G9b}{lpips}{0.103}{}{1}
\resultdef{staticq/excavator_D_staticq_G9b}{mask_lpips}{0.147}{}{1}
\resultdef{staticq/excavator_D_staticq_G9b}{mask_psnr}{24.52}{}{1}
\resultdef{staticq/excavator_D_staticq_G9b}{mask_ssim}{0.762}{}{1}
\resultdef{staticq/excavator_D_staticq_G9b}{mid_lpips}{0.132}{}{1}
\resultdef{staticq/excavator_D_staticq_G9b}{mid_mask_lpips}{0.184}{}{1}
\resultdef{staticq/excavator_D_staticq_G9b}{mid_mask_psnr}{23.01}{}{1}
\resultdef{staticq/excavator_D_staticq_G9b}{mid_mask_ssim}{0.737}{}{1}
\resultdef{staticq/excavator_D_staticq_G9b}{mid_psnr}{28.07}{}{1}
\resultdef{staticq/excavator_D_staticq_G9b}{mid_ssim}{0.887}{}{1}
\resultdef{staticq/excavator_D_staticq_G9b}{n_dynamic}{28413}{}{1}
\resultdef{staticq/excavator_D_staticq_G9b}{n_static}{78181}{}{1}
\resultdef{staticq/excavator_D_staticq_G9b}{psnr}{29.64}{}{1}
\resultdef{staticq/excavator_D_staticq_G9b}{sensor_c_neg}{0.121}{}{1}
\resultdef{staticq/excavator_D_staticq_G9b}{sensor_c_pos}{0.117}{}{1}
\resultdef{staticq/excavator_D_staticq_G9b}{sensor_warp_max_dev}{0.277}{}{1}
\resultdef{staticq/excavator_D_staticq_G9b}{ssim}{0.899}{}{1}
\resultdef{staticq/excavator_D_staticq_G9b}{train_minutes}{98}{}{1}
\resultdef{staticq/excavator_D_staticq_NB}{iter_ms_p50}{279}{}{1}
\resultdef{staticq/excavator_D_staticq_NB}{iter_ms_p95}{323}{}{1}
\resultdef{staticq/excavator_D_staticq_NB}{lpips}{0.104}{}{1}
\resultdef{staticq/excavator_D_staticq_NB}{mask_lpips}{0.152}{}{1}
\resultdef{staticq/excavator_D_staticq_NB}{mask_psnr}{23.97}{}{1}
\resultdef{staticq/excavator_D_staticq_NB}{mask_ssim}{0.754}{}{1}
\resultdef{staticq/excavator_D_staticq_NB}{mid_lpips}{0.126}{}{1}
\resultdef{staticq/excavator_D_staticq_NB}{mid_mask_lpips}{0.184}{}{1}
\resultdef{staticq/excavator_D_staticq_NB}{mid_mask_psnr}{22.71}{}{1}
\resultdef{staticq/excavator_D_staticq_NB}{mid_mask_ssim}{0.731}{}{1}
\resultdef{staticq/excavator_D_staticq_NB}{mid_psnr}{27.75}{}{1}
\resultdef{staticq/excavator_D_staticq_NB}{mid_ssim}{0.887}{}{1}
\resultdef{staticq/excavator_D_staticq_NB}{n_dynamic}{12882}{}{1}
\resultdef{staticq/excavator_D_staticq_NB}{n_static}{86894}{}{1}
\resultdef{staticq/excavator_D_staticq_NB}{psnr}{29.08}{}{1}
\resultdef{staticq/excavator_D_staticq_NB}{sensor_c_neg}{0.120}{}{1}
\resultdef{staticq/excavator_D_staticq_NB}{sensor_c_pos}{0.116}{}{1}
\resultdef{staticq/excavator_D_staticq_NB}{sensor_warp_max_dev}{0.282}{}{1}
\resultdef{staticq/excavator_D_staticq_NB}{ssim}{0.898}{}{1}
\resultdef{staticq/excavator_D_staticq_NB}{train_minutes}{121}{}{1}
\resultdef{staticq/excavator_D_staticq_NR}{iter_ms_p50}{270}{}{1}
\resultdef{staticq/excavator_D_staticq_NR}{iter_ms_p95}{314}{}{1}
\resultdef{staticq/excavator_D_staticq_NR}{lpips}{0.103}{}{1}
\resultdef{staticq/excavator_D_staticq_NR}{mask_lpips}{0.147}{}{1}
\resultdef{staticq/excavator_D_staticq_NR}{mask_psnr}{24.44}{}{1}
\resultdef{staticq/excavator_D_staticq_NR}{mask_ssim}{0.764}{}{1}
\resultdef{staticq/excavator_D_staticq_NR}{mid_lpips}{0.127}{}{1}
\resultdef{staticq/excavator_D_staticq_NR}{mid_mask_lpips}{0.178}{}{1}
\resultdef{staticq/excavator_D_staticq_NR}{mid_mask_psnr}{23.20}{}{1}
\resultdef{staticq/excavator_D_staticq_NR}{mid_mask_ssim}{0.742}{}{1}
\resultdef{staticq/excavator_D_staticq_NR}{mid_psnr}{28.36}{}{1}
\resultdef{staticq/excavator_D_staticq_NR}{mid_ssim}{0.890}{}{1}
\resultdef{staticq/excavator_D_staticq_NR}{n_dynamic}{16837}{}{1}
\resultdef{staticq/excavator_D_staticq_NR}{n_static}{85974}{}{1}
\resultdef{staticq/excavator_D_staticq_NR}{psnr}{29.58}{}{1}
\resultdef{staticq/excavator_D_staticq_NR}{sensor_c_neg}{0.120}{}{1}
\resultdef{staticq/excavator_D_staticq_NR}{sensor_c_pos}{0.117}{}{1}
\resultdef{staticq/excavator_D_staticq_NR}{sensor_warp_max_dev}{0.277}{}{1}
\resultdef{staticq/excavator_D_staticq_NR}{ssim}{0.900}{}{1}
\resultdef{staticq/excavator_D_staticq_NR}{train_minutes}{117}{}{1}
\resultdef{staticq/excavator_D_staticq_SD2NR}{iter_ms_p50}{366}{}{1}
\resultdef{staticq/excavator_D_staticq_SD2NR}{iter_ms_p95}{422}{}{1}
\resultdef{staticq/excavator_D_staticq_SD2NR}{lpips}{0.117}{}{1}
\resultdef{staticq/excavator_D_staticq_SD2NR}{mask_lpips}{0.161}{}{1}
\resultdef{staticq/excavator_D_staticq_SD2NR}{mask_psnr}{23.77}{}{1}
\resultdef{staticq/excavator_D_staticq_SD2NR}{mask_ssim}{0.736}{}{1}
\resultdef{staticq/excavator_D_staticq_SD2NR}{mid_lpips}{0.146}{}{1}
\resultdef{staticq/excavator_D_staticq_SD2NR}{mid_mask_lpips}{0.192}{}{1}
\resultdef{staticq/excavator_D_staticq_SD2NR}{mid_mask_psnr}{22.63}{}{1}
\resultdef{staticq/excavator_D_staticq_SD2NR}{mid_mask_ssim}{0.712}{}{1}
\resultdef{staticq/excavator_D_staticq_SD2NR}{mid_psnr}{27.38}{}{1}
\resultdef{staticq/excavator_D_staticq_SD2NR}{mid_ssim}{0.869}{}{1}
\resultdef{staticq/excavator_D_staticq_SD2NR}{n_dynamic}{16793}{}{1}
\resultdef{staticq/excavator_D_staticq_SD2NR}{n_static}{546462}{}{1}
\resultdef{staticq/excavator_D_staticq_SD2NR}{psnr}{28.64}{}{1}
\resultdef{staticq/excavator_D_staticq_SD2NR}{sensor_c_neg}{0.120}{}{1}
\resultdef{staticq/excavator_D_staticq_SD2NR}{sensor_c_pos}{0.117}{}{1}
\resultdef{staticq/excavator_D_staticq_SD2NR}{sensor_warp_max_dev}{0.280}{}{1}
\resultdef{staticq/excavator_D_staticq_SD2NR}{ssim}{0.883}{}{1}
\resultdef{staticq/excavator_D_staticq_SD2NR}{train_minutes}{157}{}{1}
\resultdef{staticq/excavator_D_staticq_SD4}{iter_ms_p50}{311}{}{1}
\resultdef{staticq/excavator_D_staticq_SD4}{iter_ms_p95}{363}{}{1}
\resultdef{staticq/excavator_D_staticq_SD4}{lpips}{0.107}{}{1}
\resultdef{staticq/excavator_D_staticq_SD4}{mask_lpips}{0.149}{}{1}
\resultdef{staticq/excavator_D_staticq_SD4}{mask_psnr}{24.14}{}{1}
\resultdef{staticq/excavator_D_staticq_SD4}{mask_ssim}{0.753}{}{1}
\resultdef{staticq/excavator_D_staticq_SD4}{mid_lpips}{0.136}{}{1}
\resultdef{staticq/excavator_D_staticq_SD4}{mid_mask_lpips}{0.177}{}{1}
\resultdef{staticq/excavator_D_staticq_SD4}{mid_mask_psnr}{22.92}{}{1}
\resultdef{staticq/excavator_D_staticq_SD4}{mid_mask_ssim}{0.730}{}{1}
\resultdef{staticq/excavator_D_staticq_SD4}{mid_psnr}{28.04}{}{1}
\resultdef{staticq/excavator_D_staticq_SD4}{mid_ssim}{0.882}{}{1}
\resultdef{staticq/excavator_D_staticq_SD4}{n_dynamic}{17975}{}{1}
\resultdef{staticq/excavator_D_staticq_SD4}{n_static}{171893}{}{1}
\resultdef{staticq/excavator_D_staticq_SD4}{psnr}{29.26}{}{1}
\resultdef{staticq/excavator_D_staticq_SD4}{sensor_c_neg}{0.120}{}{1}
\resultdef{staticq/excavator_D_staticq_SD4}{sensor_c_pos}{0.116}{}{1}
\resultdef{staticq/excavator_D_staticq_SD4}{sensor_warp_max_dev}{0.281}{}{1}
\resultdef{staticq/excavator_D_staticq_SD4}{ssim}{0.894}{}{1}
\resultdef{staticq/excavator_D_staticq_SD4}{train_minutes}{135}{}{1}
\resultdef{staticq/excavator_D_staticq_ctrl}{iter_ms_p50}{286}{}{1}
\resultdef{staticq/excavator_D_staticq_ctrl}{iter_ms_p95}{339}{}{1}
\resultdef{staticq/excavator_D_staticq_ctrl}{lpips}{0.106}{}{1}
\resultdef{staticq/excavator_D_staticq_ctrl}{mask_lpips}{0.150}{}{1}
\resultdef{staticq/excavator_D_staticq_ctrl}{mask_psnr}{24.46}{}{1}
\resultdef{staticq/excavator_D_staticq_ctrl}{mask_ssim}{0.762}{}{1}
\resultdef{staticq/excavator_D_staticq_ctrl}{mid_lpips}{0.132}{}{1}
\resultdef{staticq/excavator_D_staticq_ctrl}{mid_mask_lpips}{0.181}{}{1}
\resultdef{staticq/excavator_D_staticq_ctrl}{mid_mask_psnr}{23.07}{}{1}
\resultdef{staticq/excavator_D_staticq_ctrl}{mid_mask_ssim}{0.736}{}{1}
\resultdef{staticq/excavator_D_staticq_ctrl}{mid_psnr}{28.00}{}{1}
\resultdef{staticq/excavator_D_staticq_ctrl}{mid_ssim}{0.886}{}{1}
\resultdef{staticq/excavator_D_staticq_ctrl}{n_dynamic}{24957}{}{1}
\resultdef{staticq/excavator_D_staticq_ctrl}{n_static}{69138}{}{1}
\resultdef{staticq/excavator_D_staticq_ctrl}{psnr}{29.43}{}{1}
\resultdef{staticq/excavator_D_staticq_ctrl}{sensor_c_neg}{0.120}{}{1}
\resultdef{staticq/excavator_D_staticq_ctrl}{sensor_c_pos}{0.117}{}{1}
\resultdef{staticq/excavator_D_staticq_ctrl}{sensor_warp_max_dev}{0.279}{}{1}
\resultdef{staticq/excavator_D_staticq_ctrl}{ssim}{0.898}{}{1}
\resultdef{staticq/excavator_D_staticq_ctrl}{train_minutes}{125}{}{1}
\resultdef{staticq/jeep_posefix_C_staticq_ASDZ}{iter_ms_p50}{182}{}{1}
\resultdef{staticq/jeep_posefix_C_staticq_ASDZ}{iter_ms_p95}{215}{}{1}
\resultdef{staticq/jeep_posefix_C_staticq_ASDZ}{lpips}{0.050}{}{1}
\resultdef{staticq/jeep_posefix_C_staticq_ASDZ}{mask_lpips}{0.104}{}{1}
\resultdef{staticq/jeep_posefix_C_staticq_ASDZ}{mask_psnr}{26.00}{}{1}
\resultdef{staticq/jeep_posefix_C_staticq_ASDZ}{mask_ssim}{0.749}{}{1}
\resultdef{staticq/jeep_posefix_C_staticq_ASDZ}{mid_lpips}{0.053}{}{1}
\resultdef{staticq/jeep_posefix_C_staticq_ASDZ}{mid_mask_lpips}{0.114}{}{1}
\resultdef{staticq/jeep_posefix_C_staticq_ASDZ}{mid_mask_psnr}{25.50}{}{1}
\resultdef{staticq/jeep_posefix_C_staticq_ASDZ}{mid_mask_ssim}{0.732}{}{1}
\resultdef{staticq/jeep_posefix_C_staticq_ASDZ}{mid_psnr}{30.76}{}{1}
\resultdef{staticq/jeep_posefix_C_staticq_ASDZ}{mid_ssim}{0.882}{}{1}
\resultdef{staticq/jeep_posefix_C_staticq_ASDZ}{n_dynamic}{37257}{}{1}
\resultdef{staticq/jeep_posefix_C_staticq_ASDZ}{n_static}{74687}{}{1}
\resultdef{staticq/jeep_posefix_C_staticq_ASDZ}{psnr}{31.25}{}{1}
\resultdef{staticq/jeep_posefix_C_staticq_ASDZ}{sensor_c_neg}{0.108}{}{1}
\resultdef{staticq/jeep_posefix_C_staticq_ASDZ}{sensor_c_pos}{0.106}{}{1}
\resultdef{staticq/jeep_posefix_C_staticq_ASDZ}{sensor_warp_max_dev}{0.262}{}{1}
\resultdef{staticq/jeep_posefix_C_staticq_ASDZ}{ssim}{0.887}{}{1}
\resultdef{staticq/jeep_posefix_C_staticq_ASDZ}{train_minutes}{80}{}{1}
\resultdef{staticq/jeep_posefix_C_staticq_NB}{iter_ms_p50}{226}{}{1}
\resultdef{staticq/jeep_posefix_C_staticq_NB}{iter_ms_p95}{269}{}{1}
\resultdef{staticq/jeep_posefix_C_staticq_NB}{lpips}{0.049}{}{1}
\resultdef{staticq/jeep_posefix_C_staticq_NB}{mask_lpips}{0.098}{}{1}
\resultdef{staticq/jeep_posefix_C_staticq_NB}{mask_psnr}{26.02}{}{1}
\resultdef{staticq/jeep_posefix_C_staticq_NB}{mask_ssim}{0.751}{}{1}
\resultdef{staticq/jeep_posefix_C_staticq_NB}{mid_lpips}{0.053}{}{1}
\resultdef{staticq/jeep_posefix_C_staticq_NB}{mid_mask_lpips}{0.107}{}{1}
\resultdef{staticq/jeep_posefix_C_staticq_NB}{mid_mask_psnr}{25.45}{}{1}
\resultdef{staticq/jeep_posefix_C_staticq_NB}{mid_mask_ssim}{0.732}{}{1}
\resultdef{staticq/jeep_posefix_C_staticq_NB}{mid_psnr}{30.40}{}{1}
\resultdef{staticq/jeep_posefix_C_staticq_NB}{mid_ssim}{0.879}{}{1}
\resultdef{staticq/jeep_posefix_C_staticq_NB}{n_dynamic}{13276}{}{1}
\resultdef{staticq/jeep_posefix_C_staticq_NB}{n_static}{94172}{}{1}
\resultdef{staticq/jeep_posefix_C_staticq_NB}{psnr}{31.08}{}{1}
\resultdef{staticq/jeep_posefix_C_staticq_NB}{sensor_c_neg}{0.108}{}{1}
\resultdef{staticq/jeep_posefix_C_staticq_NB}{sensor_c_pos}{0.107}{}{1}
\resultdef{staticq/jeep_posefix_C_staticq_NB}{sensor_warp_max_dev}{0.259}{}{1}
\resultdef{staticq/jeep_posefix_C_staticq_NB}{ssim}{0.885}{}{1}
\resultdef{staticq/jeep_posefix_C_staticq_NB}{train_minutes}{100}{}{1}
\resultdef{staticq/jeep_posefix_C_staticq_P2}{iter_ms_p50}{208}{}{1}
\resultdef{staticq/jeep_posefix_C_staticq_P2}{iter_ms_p95}{250}{}{1}
\resultdef{staticq/jeep_posefix_C_staticq_P2}{lpips}{0.041}{}{1}
\resultdef{staticq/jeep_posefix_C_staticq_P2}{mask_lpips}{0.089}{}{1}
\resultdef{staticq/jeep_posefix_C_staticq_P2}{mask_psnr}{26.06}{}{1}
\resultdef{staticq/jeep_posefix_C_staticq_P2}{mask_ssim}{0.750}{}{1}
\resultdef{staticq/jeep_posefix_C_staticq_P2}{mid_lpips}{0.045}{}{1}
\resultdef{staticq/jeep_posefix_C_staticq_P2}{mid_mask_lpips}{0.098}{}{1}
\resultdef{staticq/jeep_posefix_C_staticq_P2}{mid_mask_psnr}{25.45}{}{1}
\resultdef{staticq/jeep_posefix_C_staticq_P2}{mid_mask_ssim}{0.730}{}{1}
\resultdef{staticq/jeep_posefix_C_staticq_P2}{mid_psnr}{30.39}{}{1}
\resultdef{staticq/jeep_posefix_C_staticq_P2}{mid_ssim}{0.877}{}{1}
\resultdef{staticq/jeep_posefix_C_staticq_P2}{n_dynamic}{26204}{}{1}
\resultdef{staticq/jeep_posefix_C_staticq_P2}{n_static}{74809}{}{1}
\resultdef{staticq/jeep_posefix_C_staticq_P2}{psnr}{31.06}{}{1}
\resultdef{staticq/jeep_posefix_C_staticq_P2}{sensor_c_neg}{0.108}{}{1}
\resultdef{staticq/jeep_posefix_C_staticq_P2}{sensor_c_pos}{0.107}{}{1}
\resultdef{staticq/jeep_posefix_C_staticq_P2}{sensor_warp_max_dev}{0.259}{}{1}
\resultdef{staticq/jeep_posefix_C_staticq_P2}{ssim}{0.884}{}{1}
\resultdef{staticq/jeep_posefix_C_staticq_P2}{train_minutes}{88}{}{1}
\resultdef{staticq/jeep_posefix_C_staticq_ctrl}{iter_ms_p50}{227}{}{1}
\resultdef{staticq/jeep_posefix_C_staticq_ctrl}{iter_ms_p95}{270}{}{1}
\resultdef{staticq/jeep_posefix_C_staticq_ctrl}{lpips}{0.048}{}{1}
\resultdef{staticq/jeep_posefix_C_staticq_ctrl}{mask_lpips}{0.095}{}{1}
\resultdef{staticq/jeep_posefix_C_staticq_ctrl}{mask_psnr}{26.06}{}{1}
\resultdef{staticq/jeep_posefix_C_staticq_ctrl}{mask_ssim}{0.752}{}{1}
\resultdef{staticq/jeep_posefix_C_staticq_ctrl}{mid_lpips}{0.051}{}{1}
\resultdef{staticq/jeep_posefix_C_staticq_ctrl}{mid_mask_lpips}{0.103}{}{1}
\resultdef{staticq/jeep_posefix_C_staticq_ctrl}{mid_mask_psnr}{25.49}{}{1}
\resultdef{staticq/jeep_posefix_C_staticq_ctrl}{mid_mask_ssim}{0.731}{}{1}
\resultdef{staticq/jeep_posefix_C_staticq_ctrl}{mid_psnr}{30.48}{}{1}
\resultdef{staticq/jeep_posefix_C_staticq_ctrl}{mid_ssim}{0.880}{}{1}
\resultdef{staticq/jeep_posefix_C_staticq_ctrl}{n_dynamic}{29157}{}{1}
\resultdef{staticq/jeep_posefix_C_staticq_ctrl}{n_static}{71958}{}{1}
\resultdef{staticq/jeep_posefix_C_staticq_ctrl}{psnr}{31.12}{}{1}
\resultdef{staticq/jeep_posefix_C_staticq_ctrl}{sensor_c_neg}{0.108}{}{1}
\resultdef{staticq/jeep_posefix_C_staticq_ctrl}{sensor_c_pos}{0.107}{}{1}
\resultdef{staticq/jeep_posefix_C_staticq_ctrl}{sensor_warp_max_dev}{0.259}{}{1}
\resultdef{staticq/jeep_posefix_C_staticq_ctrl}{ssim}{0.886}{}{1}
\resultdef{staticq/jeep_posefix_C_staticq_ctrl}{train_minutes}{100}{}{1}
\resultdef{staticq/jeep_posefix_D_staticq_ASDZ}{iter_ms_p50}{184}{}{1}
\resultdef{staticq/jeep_posefix_D_staticq_ASDZ}{iter_ms_p95}{220}{}{1}
\resultdef{staticq/jeep_posefix_D_staticq_ASDZ}{lpips}{0.080}{}{1}
\resultdef{staticq/jeep_posefix_D_staticq_ASDZ}{mask_lpips}{0.172}{}{1}
\resultdef{staticq/jeep_posefix_D_staticq_ASDZ}{mask_psnr}{22.54}{}{1}
\resultdef{staticq/jeep_posefix_D_staticq_ASDZ}{mask_ssim}{0.634}{}{1}
\resultdef{staticq/jeep_posefix_D_staticq_ASDZ}{mid_lpips}{0.096}{}{1}
\resultdef{staticq/jeep_posefix_D_staticq_ASDZ}{mid_mask_lpips}{0.207}{}{1}
\resultdef{staticq/jeep_posefix_D_staticq_ASDZ}{mid_mask_psnr}{21.19}{}{1}
\resultdef{staticq/jeep_posefix_D_staticq_ASDZ}{mid_mask_ssim}{0.594}{}{1}
\resultdef{staticq/jeep_posefix_D_staticq_ASDZ}{mid_psnr}{26.96}{}{1}
\resultdef{staticq/jeep_posefix_D_staticq_ASDZ}{mid_ssim}{0.838}{}{1}
\resultdef{staticq/jeep_posefix_D_staticq_ASDZ}{n_dynamic}{43196}{}{1}
\resultdef{staticq/jeep_posefix_D_staticq_ASDZ}{n_static}{97071}{}{1}
\resultdef{staticq/jeep_posefix_D_staticq_ASDZ}{psnr}{28.13}{}{1}
\resultdef{staticq/jeep_posefix_D_staticq_ASDZ}{sensor_c_neg}{0.099}{}{1}
\resultdef{staticq/jeep_posefix_D_staticq_ASDZ}{sensor_c_pos}{0.098}{}{1}
\resultdef{staticq/jeep_posefix_D_staticq_ASDZ}{sensor_warp_max_dev}{0.300}{}{1}
\resultdef{staticq/jeep_posefix_D_staticq_ASDZ}{ssim}{0.852}{}{1}
\resultdef{staticq/jeep_posefix_D_staticq_ASDZ}{train_minutes}{81}{}{1}
\resultdef{staticq/jeep_posefix_D_staticq_NB}{iter_ms_p50}{209}{}{1}
\resultdef{staticq/jeep_posefix_D_staticq_NB}{iter_ms_p95}{246}{}{1}
\resultdef{staticq/jeep_posefix_D_staticq_NB}{lpips}{0.087}{}{1}
\resultdef{staticq/jeep_posefix_D_staticq_NB}{mask_lpips}{0.175}{}{1}
\resultdef{staticq/jeep_posefix_D_staticq_NB}{mask_psnr}{22.51}{}{1}
\resultdef{staticq/jeep_posefix_D_staticq_NB}{mask_ssim}{0.629}{}{1}
\resultdef{staticq/jeep_posefix_D_staticq_NB}{mid_lpips}{0.101}{}{1}
\resultdef{staticq/jeep_posefix_D_staticq_NB}{mid_mask_lpips}{0.206}{}{1}
\resultdef{staticq/jeep_posefix_D_staticq_NB}{mid_mask_psnr}{21.38}{}{1}
\resultdef{staticq/jeep_posefix_D_staticq_NB}{mid_mask_ssim}{0.591}{}{1}
\resultdef{staticq/jeep_posefix_D_staticq_NB}{mid_psnr}{26.74}{}{1}
\resultdef{staticq/jeep_posefix_D_staticq_NB}{mid_ssim}{0.833}{}{1}
\resultdef{staticq/jeep_posefix_D_staticq_NB}{n_dynamic}{7491}{}{1}
\resultdef{staticq/jeep_posefix_D_staticq_NB}{n_static}{124902}{}{1}
\resultdef{staticq/jeep_posefix_D_staticq_NB}{psnr}{27.81}{}{1}
\resultdef{staticq/jeep_posefix_D_staticq_NB}{sensor_c_neg}{0.099}{}{1}
\resultdef{staticq/jeep_posefix_D_staticq_NB}{sensor_c_pos}{0.098}{}{1}
\resultdef{staticq/jeep_posefix_D_staticq_NB}{sensor_warp_max_dev}{0.300}{}{1}
\resultdef{staticq/jeep_posefix_D_staticq_NB}{ssim}{0.846}{}{1}
\resultdef{staticq/jeep_posefix_D_staticq_NB}{train_minutes}{91}{}{1}
\resultdef{staticq/jeep_posefix_D_staticq_ctrl}{iter_ms_p50}{226}{}{1}
\resultdef{staticq/jeep_posefix_D_staticq_ctrl}{iter_ms_p95}{268}{}{1}
\resultdef{staticq/jeep_posefix_D_staticq_ctrl}{lpips}{0.081}{}{1}
\resultdef{staticq/jeep_posefix_D_staticq_ctrl}{mask_lpips}{0.173}{}{1}
\resultdef{staticq/jeep_posefix_D_staticq_ctrl}{mask_psnr}{22.29}{}{1}
\resultdef{staticq/jeep_posefix_D_staticq_ctrl}{mask_ssim}{0.620}{}{1}
\resultdef{staticq/jeep_posefix_D_staticq_ctrl}{mid_lpips}{0.097}{}{1}
\resultdef{staticq/jeep_posefix_D_staticq_ctrl}{mid_mask_lpips}{0.215}{}{1}
\resultdef{staticq/jeep_posefix_D_staticq_ctrl}{mid_mask_psnr}{21.03}{}{1}
\resultdef{staticq/jeep_posefix_D_staticq_ctrl}{mid_mask_ssim}{0.578}{}{1}
\resultdef{staticq/jeep_posefix_D_staticq_ctrl}{mid_psnr}{26.70}{}{1}
\resultdef{staticq/jeep_posefix_D_staticq_ctrl}{mid_ssim}{0.834}{}{1}
\resultdef{staticq/jeep_posefix_D_staticq_ctrl}{n_dynamic}{30824}{}{1}
\resultdef{staticq/jeep_posefix_D_staticq_ctrl}{n_static}{94543}{}{1}
\resultdef{staticq/jeep_posefix_D_staticq_ctrl}{psnr}{27.93}{}{1}
\resultdef{staticq/jeep_posefix_D_staticq_ctrl}{sensor_c_neg}{0.100}{}{1}
\resultdef{staticq/jeep_posefix_D_staticq_ctrl}{sensor_c_pos}{0.099}{}{1}
\resultdef{staticq/jeep_posefix_D_staticq_ctrl}{sensor_warp_max_dev}{0.298}{}{1}
\resultdef{staticq/jeep_posefix_D_staticq_ctrl}{ssim}{0.848}{}{1}
\resultdef{staticq/jeep_posefix_D_staticq_ctrl}{train_minutes}{99}{}{1}
\resultdef{staticq/sunflower_D_staticq_G9a}{iter_ms_p50}{196}{}{1}
\resultdef{staticq/sunflower_D_staticq_G9a}{iter_ms_p95}{232}{}{1}
\resultdef{staticq/sunflower_D_staticq_G9a}{lpips}{0.106}{}{1}
\resultdef{staticq/sunflower_D_staticq_G9a}{mask_lpips}{0.213}{}{1}
\resultdef{staticq/sunflower_D_staticq_G9a}{mask_psnr}{19.06}{}{1}
\resultdef{staticq/sunflower_D_staticq_G9a}{mask_ssim}{0.656}{}{1}
\resultdef{staticq/sunflower_D_staticq_G9a}{mid_lpips}{0.126}{}{1}
\resultdef{staticq/sunflower_D_staticq_G9a}{mid_mask_lpips}{0.251}{}{1}
\resultdef{staticq/sunflower_D_staticq_G9a}{mid_mask_psnr}{18.46}{}{1}
\resultdef{staticq/sunflower_D_staticq_G9a}{mid_mask_ssim}{0.652}{}{1}
\resultdef{staticq/sunflower_D_staticq_G9a}{mid_psnr}{25.78}{}{1}
\resultdef{staticq/sunflower_D_staticq_G9a}{mid_ssim}{0.859}{}{1}
\resultdef{staticq/sunflower_D_staticq_G9a}{n_dynamic}{13232}{}{1}
\resultdef{staticq/sunflower_D_staticq_G9a}{n_static}{141634}{}{1}
\resultdef{staticq/sunflower_D_staticq_G9a}{psnr}{26.40}{}{1}
\resultdef{staticq/sunflower_D_staticq_G9a}{sensor_c_neg}{0.107}{}{1}
\resultdef{staticq/sunflower_D_staticq_G9a}{sensor_c_pos}{0.106}{}{1}
\resultdef{staticq/sunflower_D_staticq_G9a}{sensor_warp_max_dev}{0.278}{}{1}
\resultdef{staticq/sunflower_D_staticq_G9a}{ssim}{0.864}{}{1}
\resultdef{staticq/sunflower_D_staticq_G9a}{train_minutes}{86}{}{1}
\resultdef{staticq/sunflower_D_staticq_G9b}{iter_ms_p50}{193}{}{1}
\resultdef{staticq/sunflower_D_staticq_G9b}{iter_ms_p95}{229}{}{1}
\resultdef{staticq/sunflower_D_staticq_G9b}{lpips}{0.093}{}{1}
\resultdef{staticq/sunflower_D_staticq_G9b}{mask_lpips}{0.177}{}{1}
\resultdef{staticq/sunflower_D_staticq_G9b}{mask_psnr}{19.96}{}{1}
\resultdef{staticq/sunflower_D_staticq_G9b}{mask_ssim}{0.679}{}{1}
\resultdef{staticq/sunflower_D_staticq_G9b}{mid_lpips}{0.107}{}{1}
\resultdef{staticq/sunflower_D_staticq_G9b}{mid_mask_lpips}{0.201}{}{1}
\resultdef{staticq/sunflower_D_staticq_G9b}{mid_mask_psnr}{19.47}{}{1}
\resultdef{staticq/sunflower_D_staticq_G9b}{mid_mask_ssim}{0.673}{}{1}
\resultdef{staticq/sunflower_D_staticq_G9b}{mid_psnr}{26.65}{}{1}
\resultdef{staticq/sunflower_D_staticq_G9b}{mid_ssim}{0.863}{}{1}
\resultdef{staticq/sunflower_D_staticq_G9b}{n_dynamic}{7918}{}{1}
\resultdef{staticq/sunflower_D_staticq_G9b}{n_static}{144868}{}{1}
\resultdef{staticq/sunflower_D_staticq_G9b}{psnr}{27.09}{}{1}
\resultdef{staticq/sunflower_D_staticq_G9b}{sensor_c_neg}{0.108}{}{1}
\resultdef{staticq/sunflower_D_staticq_G9b}{sensor_c_pos}{0.107}{}{1}
\resultdef{staticq/sunflower_D_staticq_G9b}{sensor_warp_max_dev}{0.276}{}{1}
\resultdef{staticq/sunflower_D_staticq_G9b}{ssim}{0.868}{}{1}
\resultdef{staticq/sunflower_D_staticq_G9b}{train_minutes}{85}{}{1}
\resultdef{staticq/sunflower_D_staticq_ctrl}{iter_ms_p50}{242}{}{1}
\resultdef{staticq/sunflower_D_staticq_ctrl}{iter_ms_p95}{284}{}{1}
\resultdef{staticq/sunflower_D_staticq_ctrl}{lpips}{0.099}{}{1}
\resultdef{staticq/sunflower_D_staticq_ctrl}{mask_lpips}{0.195}{}{1}
\resultdef{staticq/sunflower_D_staticq_ctrl}{mask_psnr}{19.56}{}{1}
\resultdef{staticq/sunflower_D_staticq_ctrl}{mask_ssim}{0.667}{}{1}
\resultdef{staticq/sunflower_D_staticq_ctrl}{mid_lpips}{0.115}{}{1}
\resultdef{staticq/sunflower_D_staticq_ctrl}{mid_mask_lpips}{0.229}{}{1}
\resultdef{staticq/sunflower_D_staticq_ctrl}{mid_mask_psnr}{19.03}{}{1}
\resultdef{staticq/sunflower_D_staticq_ctrl}{mid_mask_ssim}{0.664}{}{1}
\resultdef{staticq/sunflower_D_staticq_ctrl}{mid_psnr}{26.28}{}{1}
\resultdef{staticq/sunflower_D_staticq_ctrl}{mid_ssim}{0.862}{}{1}
\resultdef{staticq/sunflower_D_staticq_ctrl}{n_dynamic}{5206}{}{1}
\resultdef{staticq/sunflower_D_staticq_ctrl}{n_static}{142343}{}{1}
\resultdef{staticq/sunflower_D_staticq_ctrl}{psnr}{26.79}{}{1}
\resultdef{staticq/sunflower_D_staticq_ctrl}{sensor_c_neg}{0.107}{}{1}
\resultdef{staticq/sunflower_D_staticq_ctrl}{sensor_c_pos}{0.107}{}{1}
\resultdef{staticq/sunflower_D_staticq_ctrl}{sensor_warp_max_dev}{0.276}{}{1}
\resultdef{staticq/sunflower_D_staticq_ctrl}{ssim}{0.866}{}{1}
\resultdef{staticq/sunflower_D_staticq_ctrl}{train_minutes}{106}{}{1}
\resultdef{sunflower_A_bases}{iter_ms_p50}{22}{0}{3}
\resultdef{sunflower_A_bases}{iter_ms_p95}{24}{0}{3}
\resultdef{sunflower_A_bases}{lpips}{0.030}{0.000}{3}
\resultdef{sunflower_A_bases}{mask_lpips}{0.031}{0.000}{3}
\resultdef{sunflower_A_bases}{mask_psnr}{29.38}{0.18}{3}
\resultdef{sunflower_A_bases}{mask_ssim}{0.856}{0.002}{3}
\resultdef{sunflower_A_bases}{mid_lpips}{0.030}{0.000}{3}
\resultdef{sunflower_A_bases}{mid_mask_lpips}{0.031}{0.000}{3}
\resultdef{sunflower_A_bases}{mid_mask_psnr}{29.48}{0.17}{3}
\resultdef{sunflower_A_bases}{mid_mask_ssim}{0.858}{0.002}{3}
\resultdef{sunflower_A_bases}{mid_psnr}{32.98}{0.04}{3}
\resultdef{sunflower_A_bases}{mid_ssim}{0.911}{0.000}{3}
\resultdef{sunflower_A_bases}{n_dynamic}{15877}{1132}{3}
\resultdef{sunflower_A_bases}{n_static}{85250}{2718}{3}
\resultdef{sunflower_A_bases}{psnr}{32.93}{0.05}{3}
\resultdef{sunflower_A_bases}{ssim}{0.910}{0.000}{3}
\resultdef{sunflower_A_bases}{train_minutes}{11}{0}{3}
\resultdef{sunflower_A_bases-evhuber}{iter_ms_p50}{90}{3}{3}
\resultdef{sunflower_A_bases-evhuber}{iter_ms_p95}{100}{4}{3}
\resultdef{sunflower_A_bases-evhuber}{lpips}{0.032}{0.000}{3}
\resultdef{sunflower_A_bases-evhuber}{mask_lpips}{0.033}{0.000}{3}
\resultdef{sunflower_A_bases-evhuber}{mask_psnr}{29.73}{0.15}{3}
\resultdef{sunflower_A_bases-evhuber}{mask_ssim}{0.861}{0.002}{3}
\resultdef{sunflower_A_bases-evhuber}{mid_lpips}{0.032}{0.000}{3}
\resultdef{sunflower_A_bases-evhuber}{mid_mask_lpips}{0.032}{0.000}{3}
\resultdef{sunflower_A_bases-evhuber}{mid_mask_psnr}{29.86}{0.12}{3}
\resultdef{sunflower_A_bases-evhuber}{mid_mask_ssim}{0.864}{0.001}{3}
\resultdef{sunflower_A_bases-evhuber}{mid_psnr}{33.00}{0.06}{3}
\resultdef{sunflower_A_bases-evhuber}{mid_ssim}{0.910}{0.000}{3}
\resultdef{sunflower_A_bases-evhuber}{n_dynamic}{16770}{997}{3}
\resultdef{sunflower_A_bases-evhuber}{n_static}{101645}{7583}{3}
\resultdef{sunflower_A_bases-evhuber}{psnr}{32.93}{0.05}{3}
\resultdef{sunflower_A_bases-evhuber}{ssim}{0.910}{0.000}{3}
\resultdef{sunflower_A_bases-evhuber}{train_minutes}{40}{1}{3}
\resultdef{sunflower_A_bases-evhuber-cgrad}{iter_ms_p50}{88}{2}{3}
\resultdef{sunflower_A_bases-evhuber-cgrad}{iter_ms_p95}{99}{3}{3}
\resultdef{sunflower_A_bases-evhuber-cgrad}{lpips}{0.031}{0.000}{3}
\resultdef{sunflower_A_bases-evhuber-cgrad}{mask_lpips}{0.033}{0.001}{3}
\resultdef{sunflower_A_bases-evhuber-cgrad}{mask_psnr}{29.66}{0.09}{3}
\resultdef{sunflower_A_bases-evhuber-cgrad}{mask_ssim}{0.860}{0.001}{3}
\resultdef{sunflower_A_bases-evhuber-cgrad}{mid_lpips}{0.031}{0.000}{3}
\resultdef{sunflower_A_bases-evhuber-cgrad}{mid_mask_lpips}{0.032}{0.001}{3}
\resultdef{sunflower_A_bases-evhuber-cgrad}{mid_mask_psnr}{29.86}{0.11}{3}
\resultdef{sunflower_A_bases-evhuber-cgrad}{mid_mask_ssim}{0.864}{0.001}{3}
\resultdef{sunflower_A_bases-evhuber-cgrad}{mid_psnr}{33.02}{0.03}{3}
\resultdef{sunflower_A_bases-evhuber-cgrad}{mid_ssim}{0.911}{0.000}{3}
\resultdef{sunflower_A_bases-evhuber-cgrad}{n_dynamic}{16461}{541}{3}
\resultdef{sunflower_A_bases-evhuber-cgrad}{n_static}{99251}{5695}{3}
\resultdef{sunflower_A_bases-evhuber-cgrad}{psnr}{32.92}{0.06}{3}
\resultdef{sunflower_A_bases-evhuber-cgrad}{ssim}{0.910}{0.000}{3}
\resultdef{sunflower_A_bases-evhuber-cgrad}{train_minutes}{39}{1}{3}
\resultdef{sunflower_A_bases-evtides}{iter_ms_p50}{96}{2}{3}
\resultdef{sunflower_A_bases-evtides}{iter_ms_p95}{107}{2}{3}
\resultdef{sunflower_A_bases-evtides}{lpips}{0.038}{0.000}{3}
\resultdef{sunflower_A_bases-evtides}{mask_lpips}{0.037}{0.001}{3}
\resultdef{sunflower_A_bases-evtides}{mask_psnr}{29.13}{0.11}{3}
\resultdef{sunflower_A_bases-evtides}{mask_ssim}{0.850}{0.002}{3}
\resultdef{sunflower_A_bases-evtides}{mid_lpips}{0.037}{0.000}{3}
\resultdef{sunflower_A_bases-evtides}{mid_mask_lpips}{0.035}{0.001}{3}
\resultdef{sunflower_A_bases-evtides}{mid_mask_psnr}{29.42}{0.11}{3}
\resultdef{sunflower_A_bases-evtides}{mid_mask_ssim}{0.857}{0.002}{3}
\resultdef{sunflower_A_bases-evtides}{mid_psnr}{32.48}{0.06}{3}
\resultdef{sunflower_A_bases-evtides}{mid_ssim}{0.907}{0.000}{3}
\resultdef{sunflower_A_bases-evtides}{n_dynamic}{15668}{1867}{3}
\resultdef{sunflower_A_bases-evtides}{n_static}{96712}{8302}{3}
\resultdef{sunflower_A_bases-evtides}{psnr}{32.30}{0.07}{3}
\resultdef{sunflower_A_bases-evtides}{ssim}{0.906}{0.000}{3}
\resultdef{sunflower_A_bases-evtides}{train_minutes}{42}{1}{3}
\resultdef{sunflower_A_bases-evtides-cgrad}{iter_ms_p50}{93}{2}{3}
\resultdef{sunflower_A_bases-evtides-cgrad}{iter_ms_p95}{104}{4}{3}
\resultdef{sunflower_A_bases-evtides-cgrad}{lpips}{0.036}{0.000}{3}
\resultdef{sunflower_A_bases-evtides-cgrad}{mask_lpips}{0.037}{0.001}{3}
\resultdef{sunflower_A_bases-evtides-cgrad}{mask_psnr}{29.14}{0.24}{3}
\resultdef{sunflower_A_bases-evtides-cgrad}{mask_ssim}{0.851}{0.003}{3}
\resultdef{sunflower_A_bases-evtides-cgrad}{mid_lpips}{0.035}{0.000}{3}
\resultdef{sunflower_A_bases-evtides-cgrad}{mid_mask_lpips}{0.035}{0.001}{3}
\resultdef{sunflower_A_bases-evtides-cgrad}{mid_mask_psnr}{29.43}{0.25}{3}
\resultdef{sunflower_A_bases-evtides-cgrad}{mid_mask_ssim}{0.859}{0.003}{3}
\resultdef{sunflower_A_bases-evtides-cgrad}{mid_psnr}{32.67}{0.08}{3}
\resultdef{sunflower_A_bases-evtides-cgrad}{mid_ssim}{0.909}{0.000}{3}
\resultdef{sunflower_A_bases-evtides-cgrad}{n_dynamic}{14464}{1091}{3}
\resultdef{sunflower_A_bases-evtides-cgrad}{n_static}{96987}{6162}{3}
\resultdef{sunflower_A_bases-evtides-cgrad}{psnr}{32.49}{0.07}{3}
\resultdef{sunflower_A_bases-evtides-cgrad}{ssim}{0.907}{0.000}{3}
\resultdef{sunflower_A_bases-evtides-cgrad}{train_minutes}{41}{1}{3}
\resultdef{sunflower_B_bases}{iter_ms_p50}{22}{0}{3}
\resultdef{sunflower_B_bases}{iter_ms_p95}{25}{1}{3}
\resultdef{sunflower_B_bases}{lpips}{0.039}{0.001}{3}
\resultdef{sunflower_B_bases}{mask_lpips}{0.059}{0.003}{3}
\resultdef{sunflower_B_bases}{mask_psnr}{22.98}{0.07}{3}
\resultdef{sunflower_B_bases}{mask_ssim}{0.739}{0.000}{3}
\resultdef{sunflower_B_bases}{mid_lpips}{0.040}{0.002}{3}
\resultdef{sunflower_B_bases}{mid_mask_lpips}{0.061}{0.003}{3}
\resultdef{sunflower_B_bases}{mid_mask_psnr}{22.53}{0.08}{3}
\resultdef{sunflower_B_bases}{mid_mask_ssim}{0.732}{0.000}{3}
\resultdef{sunflower_B_bases}{mid_psnr}{29.59}{0.17}{3}
\resultdef{sunflower_B_bases}{mid_ssim}{0.893}{0.001}{3}
\resultdef{sunflower_B_bases}{n_dynamic}{11905}{915}{3}
\resultdef{sunflower_B_bases}{n_static}{105323}{9831}{3}
\resultdef{sunflower_B_bases}{psnr}{29.94}{0.13}{3}
\resultdef{sunflower_B_bases}{ssim}{0.895}{0.000}{3}
\resultdef{sunflower_B_bases}{train_minutes}{11}{0}{3}
\resultdef{sunflower_B_bases-evhuber}{iter_ms_p50}{94}{1}{3}
\resultdef{sunflower_B_bases-evhuber}{iter_ms_p95}{107}{1}{3}
\resultdef{sunflower_B_bases-evhuber}{lpips}{0.038}{0.001}{3}
\resultdef{sunflower_B_bases-evhuber}{mask_lpips}{0.045}{0.003}{3}
\resultdef{sunflower_B_bases-evhuber}{mask_psnr}{27.49}{0.31}{3}
\resultdef{sunflower_B_bases-evhuber}{mask_ssim}{0.830}{0.003}{3}
\resultdef{sunflower_B_bases-evhuber}{mid_lpips}{0.041}{0.002}{3}
\resultdef{sunflower_B_bases-evhuber}{mid_mask_lpips}{0.052}{0.004}{3}
\resultdef{sunflower_B_bases-evhuber}{mid_mask_psnr}{26.66}{0.32}{3}
\resultdef{sunflower_B_bases-evhuber}{mid_mask_ssim}{0.822}{0.003}{3}
\resultdef{sunflower_B_bases-evhuber}{mid_psnr}{31.67}{0.18}{3}
\resultdef{sunflower_B_bases-evhuber}{mid_ssim}{0.903}{0.000}{3}
\resultdef{sunflower_B_bases-evhuber}{n_dynamic}{13598}{1117}{3}
\resultdef{sunflower_B_bases-evhuber}{n_static}{122325}{4863}{3}
\resultdef{sunflower_B_bases-evhuber}{psnr}{32.01}{0.16}{3}
\resultdef{sunflower_B_bases-evhuber}{ssim}{0.904}{0.000}{3}
\resultdef{sunflower_B_bases-evhuber}{train_minutes}{42}{0}{3}
\resultdef{sunflower_B_bases-evhuber-cgrad}{iter_ms_p50}{91}{2}{3}
\resultdef{sunflower_B_bases-evhuber-cgrad}{iter_ms_p95}{102}{2}{3}
\resultdef{sunflower_B_bases-evhuber-cgrad}{lpips}{0.036}{0.001}{3}
\resultdef{sunflower_B_bases-evhuber-cgrad}{mask_lpips}{0.045}{0.002}{3}
\resultdef{sunflower_B_bases-evhuber-cgrad}{mask_psnr}{27.43}{0.20}{3}
\resultdef{sunflower_B_bases-evhuber-cgrad}{mask_ssim}{0.831}{0.003}{3}
\resultdef{sunflower_B_bases-evhuber-cgrad}{mid_lpips}{0.040}{0.001}{3}
\resultdef{sunflower_B_bases-evhuber-cgrad}{mid_mask_lpips}{0.052}{0.004}{3}
\resultdef{sunflower_B_bases-evhuber-cgrad}{mid_mask_psnr}{26.60}{0.27}{3}
\resultdef{sunflower_B_bases-evhuber-cgrad}{mid_mask_ssim}{0.823}{0.004}{3}
\resultdef{sunflower_B_bases-evhuber-cgrad}{mid_psnr}{31.69}{0.10}{3}
\resultdef{sunflower_B_bases-evhuber-cgrad}{mid_ssim}{0.904}{0.001}{3}
\resultdef{sunflower_B_bases-evhuber-cgrad}{n_dynamic}{13237}{897}{3}
\resultdef{sunflower_B_bases-evhuber-cgrad}{n_static}{119114}{4269}{3}
\resultdef{sunflower_B_bases-evhuber-cgrad}{psnr}{32.13}{0.06}{3}
\resultdef{sunflower_B_bases-evhuber-cgrad}{ssim}{0.905}{0.000}{3}
\resultdef{sunflower_B_bases-evhuber-cgrad}{train_minutes}{40}{1}{3}
\resultdef{sunflower_B_bases-evtides}{iter_ms_p50}{99}{2}{3}
\resultdef{sunflower_B_bases-evtides}{iter_ms_p95}{110}{2}{3}
\resultdef{sunflower_B_bases-evtides}{lpips}{0.040}{0.000}{3}
\resultdef{sunflower_B_bases-evtides}{mask_lpips}{0.043}{0.001}{3}
\resultdef{sunflower_B_bases-evtides}{mask_psnr}{28.18}{0.05}{3}
\resultdef{sunflower_B_bases-evtides}{mask_ssim}{0.839}{0.002}{3}
\resultdef{sunflower_B_bases-evtides}{mid_lpips}{0.041}{0.000}{3}
\resultdef{sunflower_B_bases-evtides}{mid_mask_lpips}{0.046}{0.001}{3}
\resultdef{sunflower_B_bases-evtides}{mid_mask_psnr}{27.57}{0.02}{3}
\resultdef{sunflower_B_bases-evtides}{mid_mask_ssim}{0.833}{0.003}{3}
\resultdef{sunflower_B_bases-evtides}{mid_psnr}{31.89}{0.06}{3}
\resultdef{sunflower_B_bases-evtides}{mid_ssim}{0.903}{0.000}{3}
\resultdef{sunflower_B_bases-evtides}{n_dynamic}{11970}{169}{3}
\resultdef{sunflower_B_bases-evtides}{n_static}{115850}{1984}{3}
\resultdef{sunflower_B_bases-evtides}{psnr}{32.10}{0.06}{3}
\resultdef{sunflower_B_bases-evtides}{ssim}{0.904}{0.000}{3}
\resultdef{sunflower_B_bases-evtides}{train_minutes}{43}{1}{3}
\resultdef{sunflower_B_bases-evtides-cgrad}{iter_ms_p50}{96}{0}{3}
\resultdef{sunflower_B_bases-evtides-cgrad}{iter_ms_p95}{108}{0}{3}
\resultdef{sunflower_B_bases-evtides-cgrad}{lpips}{0.038}{0.000}{3}
\resultdef{sunflower_B_bases-evtides-cgrad}{mask_lpips}{0.042}{0.000}{3}
\resultdef{sunflower_B_bases-evtides-cgrad}{mask_psnr}{28.24}{0.05}{3}
\resultdef{sunflower_B_bases-evtides-cgrad}{mask_ssim}{0.841}{0.000}{3}
\resultdef{sunflower_B_bases-evtides-cgrad}{mid_lpips}{0.039}{0.001}{3}
\resultdef{sunflower_B_bases-evtides-cgrad}{mid_mask_lpips}{0.045}{0.001}{3}
\resultdef{sunflower_B_bases-evtides-cgrad}{mid_mask_psnr}{27.68}{0.05}{3}
\resultdef{sunflower_B_bases-evtides-cgrad}{mid_mask_ssim}{0.836}{0.001}{3}
\resultdef{sunflower_B_bases-evtides-cgrad}{mid_psnr}{32.04}{0.05}{3}
\resultdef{sunflower_B_bases-evtides-cgrad}{mid_ssim}{0.905}{0.000}{3}
\resultdef{sunflower_B_bases-evtides-cgrad}{n_dynamic}{10764}{547}{3}
\resultdef{sunflower_B_bases-evtides-cgrad}{n_static}{114700}{5774}{3}
\resultdef{sunflower_B_bases-evtides-cgrad}{psnr}{32.29}{0.03}{3}
\resultdef{sunflower_B_bases-evtides-cgrad}{ssim}{0.906}{0.000}{3}
\resultdef{sunflower_B_bases-evtides-cgrad}{train_minutes}{42}{0}{3}
\resultdef{sunflower_B_mlp-evanchor}{iter_ms_p50}{52}{1}{3}
\resultdef{sunflower_B_mlp-evanchor}{iter_ms_p95}{66}{3}{3}
\resultdef{sunflower_B_mlp-evanchor}{lpips}{0.092}{0.002}{3}
\resultdef{sunflower_B_mlp-evanchor}{mask_lpips}{0.174}{0.003}{3}
\resultdef{sunflower_B_mlp-evanchor}{mask_psnr}{20.54}{0.09}{3}
\resultdef{sunflower_B_mlp-evanchor}{mask_ssim}{0.701}{0.001}{3}
\resultdef{sunflower_B_mlp-evanchor}{mid_lpips}{0.094}{0.003}{3}
\resultdef{sunflower_B_mlp-evanchor}{mid_mask_lpips}{0.177}{0.004}{3}
\resultdef{sunflower_B_mlp-evanchor}{mid_mask_psnr}{20.30}{0.09}{3}
\resultdef{sunflower_B_mlp-evanchor}{mid_mask_ssim}{0.695}{0.001}{3}
\resultdef{sunflower_B_mlp-evanchor}{mid_psnr}{27.84}{0.14}{3}
\resultdef{sunflower_B_mlp-evanchor}{mid_ssim}{0.882}{0.000}{3}
\resultdef{sunflower_B_mlp-evanchor}{n_dynamic}{2039}{417}{3}
\resultdef{sunflower_B_mlp-evanchor}{n_static}{167538}{7885}{3}
\resultdef{sunflower_B_mlp-evanchor}{psnr}{28.00}{0.13}{3}
\resultdef{sunflower_B_mlp-evanchor}{ssim}{0.883}{0.000}{3}
\resultdef{sunflower_B_mlp-evanchor}{train_minutes}{25}{1}{3}
\resultdef{sunflower_C_bases}{iter_ms_p50}{21}{0}{3}
\resultdef{sunflower_C_bases}{iter_ms_p95}{25}{2}{3}
\resultdef{sunflower_C_bases}{lpips}{0.068}{0.007}{3}
\resultdef{sunflower_C_bases}{mask_lpips}{0.136}{0.016}{3}
\resultdef{sunflower_C_bases}{mask_psnr}{19.45}{0.26}{3}
\resultdef{sunflower_C_bases}{mask_ssim}{0.667}{0.002}{3}
\resultdef{sunflower_C_bases}{mid_lpips}{0.083}{0.007}{3}
\resultdef{sunflower_C_bases}{mid_mask_lpips}{0.175}{0.016}{3}
\resultdef{sunflower_C_bases}{mid_mask_psnr}{17.98}{0.16}{3}
\resultdef{sunflower_C_bases}{mid_mask_ssim}{0.639}{0.001}{3}
\resultdef{sunflower_C_bases}{mid_psnr}{26.10}{0.17}{3}
\resultdef{sunflower_C_bases}{mid_ssim}{0.877}{0.001}{3}
\resultdef{sunflower_C_bases}{n_dynamic}{9025}{486}{3}
\resultdef{sunflower_C_bases}{n_static}{118874}{12431}{3}
\resultdef{sunflower_C_bases}{psnr}{27.26}{0.24}{3}
\resultdef{sunflower_C_bases}{ssim}{0.881}{0.001}{3}
\resultdef{sunflower_C_bases}{train_minutes}{11}{0}{3}
\resultdef{sunflower_C_bases-evhuber}{iter_ms_p50}{93}{0}{3}
\resultdef{sunflower_C_bases-evhuber}{iter_ms_p95}{106}{1}{3}
\resultdef{sunflower_C_bases-evhuber}{lpips}{0.053}{0.003}{3}
\resultdef{sunflower_C_bases-evhuber}{mask_lpips}{0.085}{0.008}{3}
\resultdef{sunflower_C_bases-evhuber}{mask_psnr}{24.31}{0.51}{3}
\resultdef{sunflower_C_bases-evhuber}{mask_ssim}{0.778}{0.010}{3}
\resultdef{sunflower_C_bases-evhuber}{mid_lpips}{0.059}{0.004}{3}
\resultdef{sunflower_C_bases-evhuber}{mid_mask_lpips}{0.100}{0.011}{3}
\resultdef{sunflower_C_bases-evhuber}{mid_mask_psnr}{23.30}{0.55}{3}
\resultdef{sunflower_C_bases-evhuber}{mid_mask_ssim}{0.763}{0.011}{3}
\resultdef{sunflower_C_bases-evhuber}{mid_psnr}{29.81}{0.29}{3}
\resultdef{sunflower_C_bases-evhuber}{mid_ssim}{0.892}{0.001}{3}
\resultdef{sunflower_C_bases-evhuber}{n_dynamic}{10724}{1509}{3}
\resultdef{sunflower_C_bases-evhuber}{n_static}{130299}{9069}{3}
\resultdef{sunflower_C_bases-evhuber}{psnr}{30.30}{0.25}{3}
\resultdef{sunflower_C_bases-evhuber}{ssim}{0.894}{0.001}{3}
\resultdef{sunflower_C_bases-evhuber}{train_minutes}{41}{0}{3}
\resultdef{sunflower_C_bases-evhuber-cgrad}{iter_ms_p50}{88}{0}{3}
\resultdef{sunflower_C_bases-evhuber-cgrad}{iter_ms_p95}{102}{1}{3}
\resultdef{sunflower_C_bases-evhuber-cgrad}{lpips}{0.048}{0.005}{3}
\resultdef{sunflower_C_bases-evhuber-cgrad}{mask_lpips}{0.075}{0.011}{3}
\resultdef{sunflower_C_bases-evhuber-cgrad}{mask_psnr}{24.83}{0.66}{3}
\resultdef{sunflower_C_bases-evhuber-cgrad}{mask_ssim}{0.789}{0.009}{3}
\resultdef{sunflower_C_bases-evhuber-cgrad}{mid_lpips}{0.053}{0.005}{3}
\resultdef{sunflower_C_bases-evhuber-cgrad}{mid_mask_lpips}{0.088}{0.011}{3}
\resultdef{sunflower_C_bases-evhuber-cgrad}{mid_mask_psnr}{23.83}{0.52}{3}
\resultdef{sunflower_C_bases-evhuber-cgrad}{mid_mask_ssim}{0.775}{0.006}{3}
\resultdef{sunflower_C_bases-evhuber-cgrad}{mid_psnr}{30.07}{0.37}{3}
\resultdef{sunflower_C_bases-evhuber-cgrad}{mid_ssim}{0.894}{0.001}{3}
\resultdef{sunflower_C_bases-evhuber-cgrad}{n_dynamic}{10099}{394}{3}
\resultdef{sunflower_C_bases-evhuber-cgrad}{n_static}{134764}{1602}{3}
\resultdef{sunflower_C_bases-evhuber-cgrad}{psnr}{30.59}{0.38}{3}
\resultdef{sunflower_C_bases-evhuber-cgrad}{ssim}{0.896}{0.001}{3}
\resultdef{sunflower_C_bases-evhuber-cgrad}{train_minutes}{39}{0}{3}
\resultdef{sunflower_C_bases-evhuber-cgrad-bidir}{iter_ms_p50}{91}{1}{3}
\resultdef{sunflower_C_bases-evhuber-cgrad-bidir}{iter_ms_p95}{106}{1}{3}
\resultdef{sunflower_C_bases-evhuber-cgrad-bidir}{lpips}{0.054}{0.003}{3}
\resultdef{sunflower_C_bases-evhuber-cgrad-bidir}{mask_lpips}{0.088}{0.007}{3}
\resultdef{sunflower_C_bases-evhuber-cgrad-bidir}{mask_psnr}{24.12}{0.17}{3}
\resultdef{sunflower_C_bases-evhuber-cgrad-bidir}{mask_ssim}{0.776}{0.002}{3}
\resultdef{sunflower_C_bases-evhuber-cgrad-bidir}{mid_lpips}{0.061}{0.003}{3}
\resultdef{sunflower_C_bases-evhuber-cgrad-bidir}{mid_mask_lpips}{0.104}{0.006}{3}
\resultdef{sunflower_C_bases-evhuber-cgrad-bidir}{mid_mask_psnr}{23.14}{0.03}{3}
\resultdef{sunflower_C_bases-evhuber-cgrad-bidir}{mid_mask_ssim}{0.762}{0.001}{3}
\resultdef{sunflower_C_bases-evhuber-cgrad-bidir}{mid_psnr}{29.65}{0.09}{3}
\resultdef{sunflower_C_bases-evhuber-cgrad-bidir}{mid_ssim}{0.892}{0.000}{3}
\resultdef{sunflower_C_bases-evhuber-cgrad-bidir}{n_dynamic}{10068}{1757}{3}
\resultdef{sunflower_C_bases-evhuber-cgrad-bidir}{n_static}{129866}{4919}{3}
\resultdef{sunflower_C_bases-evhuber-cgrad-bidir}{psnr}{30.21}{0.13}{3}
\resultdef{sunflower_C_bases-evhuber-cgrad-bidir}{ssim}{0.895}{0.000}{3}
\resultdef{sunflower_C_bases-evhuber-cgrad-bidir}{train_minutes}{41}{0}{3}
\resultdef{sunflower_C_bases-evhuber-cgrad-bidir-drop10}{iter_ms_p50}{90}{1}{3}
\resultdef{sunflower_C_bases-evhuber-cgrad-bidir-drop10}{iter_ms_p95}{105}{2}{3}
\resultdef{sunflower_C_bases-evhuber-cgrad-bidir-drop10}{lpips}{0.062}{0.004}{3}
\resultdef{sunflower_C_bases-evhuber-cgrad-bidir-drop10}{mask_lpips}{0.112}{0.008}{3}
\resultdef{sunflower_C_bases-evhuber-cgrad-bidir-drop10}{mask_psnr}{22.40}{0.24}{3}
\resultdef{sunflower_C_bases-evhuber-cgrad-bidir-drop10}{mask_ssim}{0.738}{0.004}{3}
\resultdef{sunflower_C_bases-evhuber-cgrad-bidir-drop10}{mid_lpips}{0.073}{0.005}{3}
\resultdef{sunflower_C_bases-evhuber-cgrad-bidir-drop10}{mid_mask_lpips}{0.138}{0.009}{3}
\resultdef{sunflower_C_bases-evhuber-cgrad-bidir-drop10}{mid_mask_psnr}{21.16}{0.24}{3}
\resultdef{sunflower_C_bases-evhuber-cgrad-bidir-drop10}{mid_mask_ssim}{0.717}{0.004}{3}
\resultdef{sunflower_C_bases-evhuber-cgrad-bidir-drop10}{mid_psnr}{28.18}{0.22}{3}
\resultdef{sunflower_C_bases-evhuber-cgrad-bidir-drop10}{mid_ssim}{0.885}{0.001}{3}
\resultdef{sunflower_C_bases-evhuber-cgrad-bidir-drop10}{n_dynamic}{9276}{689}{3}
\resultdef{sunflower_C_bases-evhuber-cgrad-bidir-drop10}{n_static}{133544}{7709}{3}
\resultdef{sunflower_C_bases-evhuber-cgrad-bidir-drop10}{psnr}{29.02}{0.20}{3}
\resultdef{sunflower_C_bases-evhuber-cgrad-bidir-drop10}{ssim}{0.889}{0.001}{3}
\resultdef{sunflower_C_bases-evhuber-cgrad-bidir-drop10}{train_minutes}{40}{1}{3}
\resultdef{sunflower_C_bases-evhuber-cgrad-drop10}{iter_ms_p50}{90}{2}{3}
\resultdef{sunflower_C_bases-evhuber-cgrad-drop10}{iter_ms_p95}{104}{1}{3}
\resultdef{sunflower_C_bases-evhuber-cgrad-drop10}{lpips}{0.060}{0.004}{3}
\resultdef{sunflower_C_bases-evhuber-cgrad-drop10}{mask_lpips}{0.105}{0.011}{3}
\resultdef{sunflower_C_bases-evhuber-cgrad-drop10}{mask_psnr}{22.53}{0.45}{3}
\resultdef{sunflower_C_bases-evhuber-cgrad-drop10}{mask_ssim}{0.739}{0.011}{3}
\resultdef{sunflower_C_bases-evhuber-cgrad-drop10}{mid_lpips}{0.070}{0.005}{3}
\resultdef{sunflower_C_bases-evhuber-cgrad-drop10}{mid_mask_lpips}{0.130}{0.013}{3}
\resultdef{sunflower_C_bases-evhuber-cgrad-drop10}{mid_mask_psnr}{21.24}{0.45}{3}
\resultdef{sunflower_C_bases-evhuber-cgrad-drop10}{mid_mask_ssim}{0.717}{0.011}{3}
\resultdef{sunflower_C_bases-evhuber-cgrad-drop10}{mid_psnr}{28.45}{0.26}{3}
\resultdef{sunflower_C_bases-evhuber-cgrad-drop10}{mid_ssim}{0.886}{0.002}{3}
\resultdef{sunflower_C_bases-evhuber-cgrad-drop10}{n_dynamic}{10063}{400}{3}
\resultdef{sunflower_C_bases-evhuber-cgrad-drop10}{n_static}{135843}{1441}{3}
\resultdef{sunflower_C_bases-evhuber-cgrad-drop10}{psnr}{29.29}{0.24}{3}
\resultdef{sunflower_C_bases-evhuber-cgrad-drop10}{ssim}{0.890}{0.002}{3}
\resultdef{sunflower_C_bases-evhuber-cgrad-drop10}{train_minutes}{40}{1}{3}
\resultdef{sunflower_C_bases-evhuber-drop10}{iter_ms_p50}{87}{4}{3}
\resultdef{sunflower_C_bases-evhuber-drop10}{iter_ms_p95}{102}{8}{3}
\resultdef{sunflower_C_bases-evhuber-drop10}{lpips}{0.060}{0.005}{3}
\resultdef{sunflower_C_bases-evhuber-drop10}{mask_lpips}{0.101}{0.011}{3}
\resultdef{sunflower_C_bases-evhuber-drop10}{mask_psnr}{22.73}{0.38}{3}
\resultdef{sunflower_C_bases-evhuber-drop10}{mask_ssim}{0.742}{0.006}{3}
\resultdef{sunflower_C_bases-evhuber-drop10}{mid_lpips}{0.070}{0.005}{3}
\resultdef{sunflower_C_bases-evhuber-drop10}{mid_mask_lpips}{0.125}{0.011}{3}
\resultdef{sunflower_C_bases-evhuber-drop10}{mid_mask_psnr}{21.42}{0.34}{3}
\resultdef{sunflower_C_bases-evhuber-drop10}{mid_mask_ssim}{0.719}{0.004}{3}
\resultdef{sunflower_C_bases-evhuber-drop10}{mid_psnr}{28.26}{0.25}{3}
\resultdef{sunflower_C_bases-evhuber-drop10}{mid_ssim}{0.884}{0.001}{3}
\resultdef{sunflower_C_bases-evhuber-drop10}{n_dynamic}{11426}{666}{3}
\resultdef{sunflower_C_bases-evhuber-drop10}{n_static}{129187}{6145}{3}
\resultdef{sunflower_C_bases-evhuber-drop10}{psnr}{29.12}{0.28}{3}
\resultdef{sunflower_C_bases-evhuber-drop10}{ssim}{0.888}{0.001}{3}
\resultdef{sunflower_C_bases-evhuber-drop10}{train_minutes}{39}{2}{3}
\resultdef{sunflower_C_bases-evtides}{iter_ms_p50}{97}{1}{3}
\resultdef{sunflower_C_bases-evtides}{iter_ms_p95}{110}{1}{3}
\resultdef{sunflower_C_bases-evtides}{lpips}{0.056}{0.001}{3}
\resultdef{sunflower_C_bases-evtides}{mask_lpips}{0.087}{0.004}{3}
\resultdef{sunflower_C_bases-evtides}{mask_psnr}{24.33}{0.33}{3}
\resultdef{sunflower_C_bases-evtides}{mask_ssim}{0.785}{0.006}{3}
\resultdef{sunflower_C_bases-evtides}{mid_lpips}{0.063}{0.002}{3}
\resultdef{sunflower_C_bases-evtides}{mid_mask_lpips}{0.104}{0.007}{3}
\resultdef{sunflower_C_bases-evtides}{mid_mask_psnr}{23.24}{0.39}{3}
\resultdef{sunflower_C_bases-evtides}{mid_mask_ssim}{0.771}{0.007}{3}
\resultdef{sunflower_C_bases-evtides}{mid_psnr}{29.65}{0.18}{3}
\resultdef{sunflower_C_bases-evtides}{mid_ssim}{0.892}{0.001}{3}
\resultdef{sunflower_C_bases-evtides}{n_dynamic}{10867}{1168}{3}
\resultdef{sunflower_C_bases-evtides}{n_static}{123837}{3352}{3}
\resultdef{sunflower_C_bases-evtides}{psnr}{30.22}{0.12}{3}
\resultdef{sunflower_C_bases-evtides}{ssim}{0.894}{0.001}{3}
\resultdef{sunflower_C_bases-evtides}{train_minutes}{43}{0}{3}
\resultdef{sunflower_C_bases-evtides-cgrad}{iter_ms_p50}{93}{1}{3}
\resultdef{sunflower_C_bases-evtides-cgrad}{iter_ms_p95}{108}{3}{3}
\resultdef{sunflower_C_bases-evtides-cgrad}{lpips}{0.058}{0.002}{3}
\resultdef{sunflower_C_bases-evtides-cgrad}{mask_lpips}{0.094}{0.006}{3}
\resultdef{sunflower_C_bases-evtides-cgrad}{mask_psnr}{24.13}{0.49}{3}
\resultdef{sunflower_C_bases-evtides-cgrad}{mask_ssim}{0.784}{0.008}{3}
\resultdef{sunflower_C_bases-evtides-cgrad}{mid_lpips}{0.064}{0.003}{3}
\resultdef{sunflower_C_bases-evtides-cgrad}{mid_mask_lpips}{0.108}{0.008}{3}
\resultdef{sunflower_C_bases-evtides-cgrad}{mid_mask_psnr}{23.22}{0.53}{3}
\resultdef{sunflower_C_bases-evtides-cgrad}{mid_mask_ssim}{0.773}{0.009}{3}
\resultdef{sunflower_C_bases-evtides-cgrad}{mid_psnr}{29.70}{0.25}{3}
\resultdef{sunflower_C_bases-evtides-cgrad}{mid_ssim}{0.893}{0.001}{3}
\resultdef{sunflower_C_bases-evtides-cgrad}{n_dynamic}{9099}{365}{3}
\resultdef{sunflower_C_bases-evtides-cgrad}{n_static}{125429}{4680}{3}
\resultdef{sunflower_C_bases-evtides-cgrad}{psnr}{30.20}{0.21}{3}
\resultdef{sunflower_C_bases-evtides-cgrad}{ssim}{0.895}{0.001}{3}
\resultdef{sunflower_C_bases-evtides-cgrad}{train_minutes}{42}{1}{3}
\resultdef{sunflower_C_bases-evtides-cgrad-bidir}{iter_ms_p50}{99}{2}{3}
\resultdef{sunflower_C_bases-evtides-cgrad-bidir}{iter_ms_p95}{114}{5}{3}
\resultdef{sunflower_C_bases-evtides-cgrad-bidir}{lpips}{0.056}{0.004}{3}
\resultdef{sunflower_C_bases-evtides-cgrad-bidir}{mask_lpips}{0.090}{0.010}{3}
\resultdef{sunflower_C_bases-evtides-cgrad-bidir}{mask_psnr}{24.31}{0.63}{3}
\resultdef{sunflower_C_bases-evtides-cgrad-bidir}{mask_ssim}{0.788}{0.010}{3}
\resultdef{sunflower_C_bases-evtides-cgrad-bidir}{mid_lpips}{0.063}{0.004}{3}
\resultdef{sunflower_C_bases-evtides-cgrad-bidir}{mid_mask_lpips}{0.106}{0.011}{3}
\resultdef{sunflower_C_bases-evtides-cgrad-bidir}{mid_mask_psnr}{23.27}{0.47}{3}
\resultdef{sunflower_C_bases-evtides-cgrad-bidir}{mid_mask_ssim}{0.775}{0.008}{3}
\resultdef{sunflower_C_bases-evtides-cgrad-bidir}{mid_psnr}{29.73}{0.24}{3}
\resultdef{sunflower_C_bases-evtides-cgrad-bidir}{mid_ssim}{0.893}{0.001}{3}
\resultdef{sunflower_C_bases-evtides-cgrad-bidir}{n_dynamic}{9277}{1139}{3}
\resultdef{sunflower_C_bases-evtides-cgrad-bidir}{n_static}{123414}{9410}{3}
\resultdef{sunflower_C_bases-evtides-cgrad-bidir}{psnr}{30.31}{0.29}{3}
\resultdef{sunflower_C_bases-evtides-cgrad-bidir}{ssim}{0.896}{0.001}{3}
\resultdef{sunflower_C_bases-evtides-cgrad-bidir}{train_minutes}{44}{1}{3}
\resultdef{sunflower_C_bases-evtides-cgrad-bidir-drop10}{iter_ms_p50}{96}{1}{3}
\resultdef{sunflower_C_bases-evtides-cgrad-bidir-drop10}{iter_ms_p95}{109}{1}{3}
\resultdef{sunflower_C_bases-evtides-cgrad-bidir-drop10}{lpips}{0.060}{0.004}{3}
\resultdef{sunflower_C_bases-evtides-cgrad-bidir-drop10}{mask_lpips}{0.097}{0.008}{3}
\resultdef{sunflower_C_bases-evtides-cgrad-bidir-drop10}{mask_psnr}{23.40}{0.43}{3}
\resultdef{sunflower_C_bases-evtides-cgrad-bidir-drop10}{mask_ssim}{0.771}{0.007}{3}
\resultdef{sunflower_C_bases-evtides-cgrad-bidir-drop10}{mid_lpips}{0.069}{0.005}{3}
\resultdef{sunflower_C_bases-evtides-cgrad-bidir-drop10}{mid_mask_lpips}{0.119}{0.009}{3}
\resultdef{sunflower_C_bases-evtides-cgrad-bidir-drop10}{mid_mask_psnr}{21.99}{0.39}{3}
\resultdef{sunflower_C_bases-evtides-cgrad-bidir-drop10}{mid_mask_ssim}{0.750}{0.007}{3}
\resultdef{sunflower_C_bases-evtides-cgrad-bidir-drop10}{mid_psnr}{28.82}{0.35}{3}
\resultdef{sunflower_C_bases-evtides-cgrad-bidir-drop10}{mid_ssim}{0.890}{0.001}{3}
\resultdef{sunflower_C_bases-evtides-cgrad-bidir-drop10}{n_dynamic}{8679}{574}{3}
\resultdef{sunflower_C_bases-evtides-cgrad-bidir-drop10}{n_static}{122398}{4485}{3}
\resultdef{sunflower_C_bases-evtides-cgrad-bidir-drop10}{psnr}{29.67}{0.34}{3}
\resultdef{sunflower_C_bases-evtides-cgrad-bidir-drop10}{ssim}{0.893}{0.001}{3}
\resultdef{sunflower_C_bases-evtides-cgrad-bidir-drop10}{train_minutes}{42}{0}{3}
\resultdef{sunflower_C_bases-evtides-cgrad-drop10}{iter_ms_p50}{94}{0}{3}
\resultdef{sunflower_C_bases-evtides-cgrad-drop10}{iter_ms_p95}{107}{1}{3}
\resultdef{sunflower_C_bases-evtides-cgrad-drop10}{lpips}{0.057}{0.009}{3}
\resultdef{sunflower_C_bases-evtides-cgrad-drop10}{mask_lpips}{0.089}{0.021}{3}
\resultdef{sunflower_C_bases-evtides-cgrad-drop10}{mask_psnr}{23.79}{0.90}{3}
\resultdef{sunflower_C_bases-evtides-cgrad-drop10}{mask_ssim}{0.776}{0.013}{3}
\resultdef{sunflower_C_bases-evtides-cgrad-drop10}{mid_lpips}{0.066}{0.009}{3}
\resultdef{sunflower_C_bases-evtides-cgrad-drop10}{mid_mask_lpips}{0.110}{0.020}{3}
\resultdef{sunflower_C_bases-evtides-cgrad-drop10}{mid_mask_psnr}{22.25}{0.67}{3}
\resultdef{sunflower_C_bases-evtides-cgrad-drop10}{mid_mask_ssim}{0.753}{0.010}{3}
\resultdef{sunflower_C_bases-evtides-cgrad-drop10}{mid_psnr}{29.05}{0.49}{3}
\resultdef{sunflower_C_bases-evtides-cgrad-drop10}{mid_ssim}{0.891}{0.002}{3}
\resultdef{sunflower_C_bases-evtides-cgrad-drop10}{n_dynamic}{10440}{1083}{3}
\resultdef{sunflower_C_bases-evtides-cgrad-drop10}{n_static}{121503}{9666}{3}
\resultdef{sunflower_C_bases-evtides-cgrad-drop10}{psnr}{29.94}{0.57}{3}
\resultdef{sunflower_C_bases-evtides-cgrad-drop10}{ssim}{0.894}{0.002}{3}
\resultdef{sunflower_C_bases-evtides-cgrad-drop10}{train_minutes}{42}{0}{3}
\resultdef{sunflower_C_bases-evtides-drop10}{iter_ms_p50}{88}{2}{3}
\resultdef{sunflower_C_bases-evtides-drop10}{iter_ms_p95}{102}{4}{3}
\resultdef{sunflower_C_bases-evtides-drop10}{lpips}{0.061}{0.002}{3}
\resultdef{sunflower_C_bases-evtides-drop10}{mask_lpips}{0.095}{0.004}{3}
\resultdef{sunflower_C_bases-evtides-drop10}{mask_psnr}{23.52}{0.24}{3}
\resultdef{sunflower_C_bases-evtides-drop10}{mask_ssim}{0.770}{0.005}{3}
\resultdef{sunflower_C_bases-evtides-drop10}{mid_lpips}{0.070}{0.002}{3}
\resultdef{sunflower_C_bases-evtides-drop10}{mid_mask_lpips}{0.116}{0.006}{3}
\resultdef{sunflower_C_bases-evtides-drop10}{mid_mask_psnr}{22.11}{0.29}{3}
\resultdef{sunflower_C_bases-evtides-drop10}{mid_mask_ssim}{0.749}{0.004}{3}
\resultdef{sunflower_C_bases-evtides-drop10}{mid_psnr}{28.72}{0.17}{3}
\resultdef{sunflower_C_bases-evtides-drop10}{mid_ssim}{0.887}{0.001}{3}
\resultdef{sunflower_C_bases-evtides-drop10}{n_dynamic}{10466}{1255}{3}
\resultdef{sunflower_C_bases-evtides-drop10}{n_static}{127070}{4280}{3}
\resultdef{sunflower_C_bases-evtides-drop10}{psnr}{29.49}{0.16}{3}
\resultdef{sunflower_C_bases-evtides-drop10}{ssim}{0.891}{0.001}{3}
\resultdef{sunflower_C_bases-evtides-drop10}{train_minutes}{39}{1}{3}
\resultdef{tailrun/bird_D_tailrun_T_r5k}{iter_ms_p50}{225}{}{1}
\resultdef{tailrun/bird_D_tailrun_T_r5k}{iter_ms_p95}{295}{}{1}
\resultdef{tailrun/bird_D_tailrun_T_r5k}{lpips}{0.077}{}{1}
\resultdef{tailrun/bird_D_tailrun_T_r5k}{mask_lpips}{0.178}{}{1}
\resultdef{tailrun/bird_D_tailrun_T_r5k}{mask_psnr}{23.74}{}{1}
\resultdef{tailrun/bird_D_tailrun_T_r5k}{mask_ssim}{0.709}{}{1}
\resultdef{tailrun/bird_D_tailrun_T_r5k}{mid_lpips}{0.093}{}{1}
\resultdef{tailrun/bird_D_tailrun_T_r5k}{mid_mask_lpips}{0.210}{}{1}
\resultdef{tailrun/bird_D_tailrun_T_r5k}{mid_mask_psnr}{23.02}{}{1}
\resultdef{tailrun/bird_D_tailrun_T_r5k}{mid_mask_ssim}{0.707}{}{1}
\resultdef{tailrun/bird_D_tailrun_T_r5k}{mid_psnr}{29.07}{}{1}
\resultdef{tailrun/bird_D_tailrun_T_r5k}{mid_ssim}{0.876}{}{1}
\resultdef{tailrun/bird_D_tailrun_T_r5k}{n_dynamic}{83036}{}{1}
\resultdef{tailrun/bird_D_tailrun_T_r5k}{n_static}{106526}{}{1}
\resultdef{tailrun/bird_D_tailrun_T_r5k}{psnr}{30.19}{}{1}
\resultdef{tailrun/bird_D_tailrun_T_r5k}{sensor_c_neg}{0.142}{}{1}
\resultdef{tailrun/bird_D_tailrun_T_r5k}{sensor_c_pos}{0.142}{}{1}
\resultdef{tailrun/bird_D_tailrun_T_r5k}{sensor_warp_max_dev}{0.062}{}{1}
\resultdef{tailrun/bird_D_tailrun_T_r5k}{ssim}{0.882}{}{1}
\resultdef{tailrun/bird_D_tailrun_T_r5k}{train_minutes}{93}{}{1}
\resultdef{tailrun/bird_D_tailrun_ctl_r5k}{iter_ms_p50}{221}{}{1}
\resultdef{tailrun/bird_D_tailrun_ctl_r5k}{iter_ms_p95}{276}{}{1}
\resultdef{tailrun/bird_D_tailrun_ctl_r5k}{lpips}{0.080}{}{1}
\resultdef{tailrun/bird_D_tailrun_ctl_r5k}{mask_lpips}{0.180}{}{1}
\resultdef{tailrun/bird_D_tailrun_ctl_r5k}{mask_psnr}{23.56}{}{1}
\resultdef{tailrun/bird_D_tailrun_ctl_r5k}{mask_ssim}{0.706}{}{1}
\resultdef{tailrun/bird_D_tailrun_ctl_r5k}{mid_lpips}{0.095}{}{1}
\resultdef{tailrun/bird_D_tailrun_ctl_r5k}{mid_mask_lpips}{0.208}{}{1}
\resultdef{tailrun/bird_D_tailrun_ctl_r5k}{mid_mask_psnr}{23.04}{}{1}
\resultdef{tailrun/bird_D_tailrun_ctl_r5k}{mid_mask_ssim}{0.709}{}{1}
\resultdef{tailrun/bird_D_tailrun_ctl_r5k}{mid_psnr}{29.12}{}{1}
\resultdef{tailrun/bird_D_tailrun_ctl_r5k}{mid_ssim}{0.876}{}{1}
\resultdef{tailrun/bird_D_tailrun_ctl_r5k}{n_dynamic}{97725}{}{1}
\resultdef{tailrun/bird_D_tailrun_ctl_r5k}{n_static}{98491}{}{1}
\resultdef{tailrun/bird_D_tailrun_ctl_r5k}{psnr}{30.09}{}{1}
\resultdef{tailrun/bird_D_tailrun_ctl_r5k}{sensor_c_neg}{0.142}{}{1}
\resultdef{tailrun/bird_D_tailrun_ctl_r5k}{sensor_c_pos}{0.142}{}{1}
\resultdef{tailrun/bird_D_tailrun_ctl_r5k}{sensor_warp_max_dev}{0.062}{}{1}
\resultdef{tailrun/bird_D_tailrun_ctl_r5k}{ssim}{0.881}{}{1}
\resultdef{tailrun/bird_D_tailrun_ctl_r5k}{train_minutes}{87}{}{1}
\resultdef{tailrun/sunflower_D_tailrun_T_r5k}{iter_ms_p50}{244}{}{1}
\resultdef{tailrun/sunflower_D_tailrun_T_r5k}{iter_ms_p95}{297}{}{1}
\resultdef{tailrun/sunflower_D_tailrun_T_r5k}{lpips}{0.108}{}{1}
\resultdef{tailrun/sunflower_D_tailrun_T_r5k}{mask_lpips}{0.216}{}{1}
\resultdef{tailrun/sunflower_D_tailrun_T_r5k}{mask_psnr}{19.13}{}{1}
\resultdef{tailrun/sunflower_D_tailrun_T_r5k}{mask_ssim}{0.657}{}{1}
\resultdef{tailrun/sunflower_D_tailrun_T_r5k}{mid_lpips}{0.125}{}{1}
\resultdef{tailrun/sunflower_D_tailrun_T_r5k}{mid_mask_lpips}{0.244}{}{1}
\resultdef{tailrun/sunflower_D_tailrun_T_r5k}{mid_mask_psnr}{18.62}{}{1}
\resultdef{tailrun/sunflower_D_tailrun_T_r5k}{mid_mask_ssim}{0.653}{}{1}
\resultdef{tailrun/sunflower_D_tailrun_T_r5k}{mid_psnr}{25.91}{}{1}
\resultdef{tailrun/sunflower_D_tailrun_T_r5k}{mid_ssim}{0.858}{}{1}
\resultdef{tailrun/sunflower_D_tailrun_T_r5k}{n_dynamic}{4109}{}{1}
\resultdef{tailrun/sunflower_D_tailrun_T_r5k}{n_static}{157102}{}{1}
\resultdef{tailrun/sunflower_D_tailrun_T_r5k}{psnr}{26.46}{}{1}
\resultdef{tailrun/sunflower_D_tailrun_T_r5k}{sensor_c_neg}{0.107}{}{1}
\resultdef{tailrun/sunflower_D_tailrun_T_r5k}{sensor_c_pos}{0.106}{}{1}
\resultdef{tailrun/sunflower_D_tailrun_T_r5k}{sensor_warp_max_dev}{0.274}{}{1}
\resultdef{tailrun/sunflower_D_tailrun_T_r5k}{ssim}{0.864}{}{1}
\resultdef{tailrun/sunflower_D_tailrun_T_r5k}{train_minutes}{110}{}{1}
\resultdef{tailrun/sunflower_D_tailrun_ctl_r5k}{iter_ms_p50}{239}{}{1}
\resultdef{tailrun/sunflower_D_tailrun_ctl_r5k}{iter_ms_p95}{282}{}{1}
\resultdef{tailrun/sunflower_D_tailrun_ctl_r5k}{lpips}{0.094}{}{1}
\resultdef{tailrun/sunflower_D_tailrun_ctl_r5k}{mask_lpips}{0.184}{}{1}
\resultdef{tailrun/sunflower_D_tailrun_ctl_r5k}{mask_psnr}{20.13}{}{1}
\resultdef{tailrun/sunflower_D_tailrun_ctl_r5k}{mask_ssim}{0.684}{}{1}
\resultdef{tailrun/sunflower_D_tailrun_ctl_r5k}{mid_lpips}{0.106}{}{1}
\resultdef{tailrun/sunflower_D_tailrun_ctl_r5k}{mid_mask_lpips}{0.202}{}{1}
\resultdef{tailrun/sunflower_D_tailrun_ctl_r5k}{mid_mask_psnr}{19.71}{}{1}
\resultdef{tailrun/sunflower_D_tailrun_ctl_r5k}{mid_mask_ssim}{0.683}{}{1}
\resultdef{tailrun/sunflower_D_tailrun_ctl_r5k}{mid_psnr}{26.82}{}{1}
\resultdef{tailrun/sunflower_D_tailrun_ctl_r5k}{mid_ssim}{0.865}{}{1}
\resultdef{tailrun/sunflower_D_tailrun_ctl_r5k}{n_dynamic}{6651}{}{1}
\resultdef{tailrun/sunflower_D_tailrun_ctl_r5k}{n_static}{140418}{}{1}
\resultdef{tailrun/sunflower_D_tailrun_ctl_r5k}{psnr}{27.23}{}{1}
\resultdef{tailrun/sunflower_D_tailrun_ctl_r5k}{sensor_c_neg}{0.108}{}{1}
\resultdef{tailrun/sunflower_D_tailrun_ctl_r5k}{sensor_c_pos}{0.107}{}{1}
\resultdef{tailrun/sunflower_D_tailrun_ctl_r5k}{sensor_warp_max_dev}{0.275}{}{1}
\resultdef{tailrun/sunflower_D_tailrun_ctl_r5k}{ssim}{0.869}{}{1}
\resultdef{tailrun/sunflower_D_tailrun_ctl_r5k}{train_minutes}{104}{}{1}
\resultdef{tangent/bird_C_bases-evL1-w100-cat4}{iter_ms_p50}{130}{1}{3}
\resultdef{tangent/bird_C_bases-evL1-w100-cat4}{iter_ms_p95}{155}{2}{3}
\resultdef{tangent/bird_C_bases-evL1-w100-cat4}{lpips}{0.066}{0.002}{3}
\resultdef{tangent/bird_C_bases-evL1-w100-cat4}{mask_lpips}{0.139}{0.005}{3}
\resultdef{tangent/bird_C_bases-evL1-w100-cat4}{mask_psnr}{26.09}{0.24}{3}
\resultdef{tangent/bird_C_bases-evL1-w100-cat4}{mask_ssim}{0.749}{0.003}{3}
\resultdef{tangent/bird_C_bases-evL1-w100-cat4}{mid_lpips}{0.072}{0.002}{3}
\resultdef{tangent/bird_C_bases-evL1-w100-cat4}{mid_mask_lpips}{0.157}{0.004}{3}
\resultdef{tangent/bird_C_bases-evL1-w100-cat4}{mid_mask_psnr}{25.19}{0.06}{3}
\resultdef{tangent/bird_C_bases-evL1-w100-cat4}{mid_mask_ssim}{0.735}{0.002}{3}
\resultdef{tangent/bird_C_bases-evL1-w100-cat4}{mid_psnr}{31.56}{0.05}{3}
\resultdef{tangent/bird_C_bases-evL1-w100-cat4}{mid_ssim}{0.890}{0.000}{3}
\resultdef{tangent/bird_C_bases-evL1-w100-cat4}{n_dynamic}{34725}{2853}{3}
\resultdef{tangent/bird_C_bases-evL1-w100-cat4}{n_static}{77983}{17192}{3}
\resultdef{tangent/bird_C_bases-evL1-w100-cat4}{psnr}{32.24}{0.17}{3}
\resultdef{tangent/bird_C_bases-evL1-w100-cat4}{ssim}{0.894}{0.001}{3}
\resultdef{tangent/bird_C_bases-evL1-w100-cat4}{train_minutes}{58}{1}{3}
\resultdef{tangent/bird_C_bases-evL1-w100-cat4-local}{iter_ms_p50}{252}{}{1}
\resultdef{tangent/bird_C_bases-evL1-w100-cat4-local}{iter_ms_p95}{864}{}{1}
\resultdef{tangent/bird_C_bases-evL1-w100-cat4-local}{lpips}{0.065}{}{1}
\resultdef{tangent/bird_C_bases-evL1-w100-cat4-local}{mask_lpips}{0.137}{}{1}
\resultdef{tangent/bird_C_bases-evL1-w100-cat4-local}{mask_psnr}{26.23}{}{1}
\resultdef{tangent/bird_C_bases-evL1-w100-cat4-local}{mask_ssim}{0.750}{}{1}
\resultdef{tangent/bird_C_bases-evL1-w100-cat4-local}{mid_lpips}{0.072}{}{1}
\resultdef{tangent/bird_C_bases-evL1-w100-cat4-local}{mid_mask_lpips}{0.157}{}{1}
\resultdef{tangent/bird_C_bases-evL1-w100-cat4-local}{mid_mask_psnr}{25.28}{}{1}
\resultdef{tangent/bird_C_bases-evL1-w100-cat4-local}{mid_mask_ssim}{0.735}{}{1}
\resultdef{tangent/bird_C_bases-evL1-w100-cat4-local}{mid_psnr}{31.59}{}{1}
\resultdef{tangent/bird_C_bases-evL1-w100-cat4-local}{mid_ssim}{0.890}{}{1}
\resultdef{tangent/bird_C_bases-evL1-w100-cat4-local}{n_dynamic}{30943}{}{1}
\resultdef{tangent/bird_C_bases-evL1-w100-cat4-local}{n_static}{69992}{}{1}
\resultdef{tangent/bird_C_bases-evL1-w100-cat4-local}{psnr}{32.35}{}{1}
\resultdef{tangent/bird_C_bases-evL1-w100-cat4-local}{ssim}{0.893}{}{1}
\resultdef{tangent/bird_C_bases-evL1-w100-cat4-local}{train_minutes}{164}{}{1}
\resultdef{tangent/bird_C_bases-evL1-w100-lin1}{iter_ms_p50}{74}{1}{3}
\resultdef{tangent/bird_C_bases-evL1-w100-lin1}{iter_ms_p95}{87}{2}{3}
\resultdef{tangent/bird_C_bases-evL1-w100-lin1}{lpips}{0.067}{0.001}{3}
\resultdef{tangent/bird_C_bases-evL1-w100-lin1}{mask_lpips}{0.145}{0.002}{3}
\resultdef{tangent/bird_C_bases-evL1-w100-lin1}{mask_psnr}{25.89}{0.01}{3}
\resultdef{tangent/bird_C_bases-evL1-w100-lin1}{mask_ssim}{0.743}{0.001}{3}
\resultdef{tangent/bird_C_bases-evL1-w100-lin1}{mid_lpips}{0.074}{0.000}{3}
\resultdef{tangent/bird_C_bases-evL1-w100-lin1}{mid_mask_lpips}{0.168}{0.001}{3}
\resultdef{tangent/bird_C_bases-evL1-w100-lin1}{mid_mask_psnr}{25.13}{0.10}{3}
\resultdef{tangent/bird_C_bases-evL1-w100-lin1}{mid_mask_ssim}{0.731}{0.003}{3}
\resultdef{tangent/bird_C_bases-evL1-w100-lin1}{mid_psnr}{31.59}{0.07}{3}
\resultdef{tangent/bird_C_bases-evL1-w100-lin1}{mid_ssim}{0.891}{0.001}{3}
\resultdef{tangent/bird_C_bases-evL1-w100-lin1}{n_dynamic}{39299}{3769}{3}
\resultdef{tangent/bird_C_bases-evL1-w100-lin1}{n_static}{70261}{7669}{3}
\resultdef{tangent/bird_C_bases-evL1-w100-lin1}{psnr}{32.22}{0.02}{3}
\resultdef{tangent/bird_C_bases-evL1-w100-lin1}{ssim}{0.894}{0.000}{3}
\resultdef{tangent/bird_C_bases-evL1-w100-lin1}{train_minutes}{33}{0}{3}
\resultdef{tangent/bird_C_bases-evL1-w100-tan1}{iter_ms_p50}{79}{0}{3}
\resultdef{tangent/bird_C_bases-evL1-w100-tan1}{iter_ms_p95}{90}{2}{3}
\resultdef{tangent/bird_C_bases-evL1-w100-tan1}{lpips}{0.071}{0.002}{3}
\resultdef{tangent/bird_C_bases-evL1-w100-tan1}{mask_lpips}{0.160}{0.005}{3}
\resultdef{tangent/bird_C_bases-evL1-w100-tan1}{mask_psnr}{25.89}{0.15}{3}
\resultdef{tangent/bird_C_bases-evL1-w100-tan1}{mask_ssim}{0.750}{0.001}{3}
\resultdef{tangent/bird_C_bases-evL1-w100-tan1}{mid_lpips}{0.077}{0.001}{3}
\resultdef{tangent/bird_C_bases-evL1-w100-tan1}{mid_mask_lpips}{0.180}{0.002}{3}
\resultdef{tangent/bird_C_bases-evL1-w100-tan1}{mid_mask_psnr}{25.14}{0.03}{3}
\resultdef{tangent/bird_C_bases-evL1-w100-tan1}{mid_mask_ssim}{0.739}{0.002}{3}
\resultdef{tangent/bird_C_bases-evL1-w100-tan1}{mid_psnr}{31.57}{0.05}{3}
\resultdef{tangent/bird_C_bases-evL1-w100-tan1}{mid_ssim}{0.892}{0.001}{3}
\resultdef{tangent/bird_C_bases-evL1-w100-tan1}{n_dynamic}{34015}{3809}{3}
\resultdef{tangent/bird_C_bases-evL1-w100-tan1}{n_static}{69663}{18818}{3}
\resultdef{tangent/bird_C_bases-evL1-w100-tan1}{psnr}{32.20}{0.10}{3}
\resultdef{tangent/bird_C_bases-evL1-w100-tan1}{ssim}{0.895}{0.000}{3}
\resultdef{tangent/bird_C_bases-evL1-w100-tan1}{train_minutes}{35}{0}{3}
\resultdef{tangent/bird_C_bases-evL1-w100-tan2}{iter_ms_p50}{98}{2}{3}
\resultdef{tangent/bird_C_bases-evL1-w100-tan2}{iter_ms_p95}{109}{2}{3}
\resultdef{tangent/bird_C_bases-evL1-w100-tan2}{lpips}{0.067}{0.001}{3}
\resultdef{tangent/bird_C_bases-evL1-w100-tan2}{mask_lpips}{0.146}{0.003}{3}
\resultdef{tangent/bird_C_bases-evL1-w100-tan2}{mask_psnr}{26.00}{0.17}{3}
\resultdef{tangent/bird_C_bases-evL1-w100-tan2}{mask_ssim}{0.750}{0.001}{3}
\resultdef{tangent/bird_C_bases-evL1-w100-tan2}{mid_lpips}{0.073}{0.001}{3}
\resultdef{tangent/bird_C_bases-evL1-w100-tan2}{mid_mask_lpips}{0.165}{0.003}{3}
\resultdef{tangent/bird_C_bases-evL1-w100-tan2}{mid_mask_psnr}{25.16}{0.14}{3}
\resultdef{tangent/bird_C_bases-evL1-w100-tan2}{mid_mask_ssim}{0.737}{0.001}{3}
\resultdef{tangent/bird_C_bases-evL1-w100-tan2}{mid_psnr}{31.54}{0.11}{3}
\resultdef{tangent/bird_C_bases-evL1-w100-tan2}{mid_ssim}{0.891}{0.000}{3}
\resultdef{tangent/bird_C_bases-evL1-w100-tan2}{n_dynamic}{41767}{428}{3}
\resultdef{tangent/bird_C_bases-evL1-w100-tan2}{n_static}{68885}{4713}{3}
\resultdef{tangent/bird_C_bases-evL1-w100-tan2}{psnr}{32.22}{0.13}{3}
\resultdef{tangent/bird_C_bases-evL1-w100-tan2}{ssim}{0.894}{0.000}{3}
\resultdef{tangent/bird_C_bases-evL1-w100-tan2}{train_minutes}{43}{1}{3}
\resultdef{tangent/bird_C_bases-evL1-w100-tan2-local}{iter_ms_p50}{228}{}{1}
\resultdef{tangent/bird_C_bases-evL1-w100-tan2-local}{iter_ms_p95}{401}{}{1}
\resultdef{tangent/bird_C_bases-evL1-w100-tan2-local}{lpips}{0.067}{}{1}
\resultdef{tangent/bird_C_bases-evL1-w100-tan2-local}{mask_lpips}{0.147}{}{1}
\resultdef{tangent/bird_C_bases-evL1-w100-tan2-local}{mask_psnr}{25.88}{}{1}
\resultdef{tangent/bird_C_bases-evL1-w100-tan2-local}{mask_ssim}{0.748}{}{1}
\resultdef{tangent/bird_C_bases-evL1-w100-tan2-local}{mid_lpips}{0.073}{}{1}
\resultdef{tangent/bird_C_bases-evL1-w100-tan2-local}{mid_mask_lpips}{0.166}{}{1}
\resultdef{tangent/bird_C_bases-evL1-w100-tan2-local}{mid_mask_psnr}{25.04}{}{1}
\resultdef{tangent/bird_C_bases-evL1-w100-tan2-local}{mid_mask_ssim}{0.736}{}{1}
\resultdef{tangent/bird_C_bases-evL1-w100-tan2-local}{mid_psnr}{31.40}{}{1}
\resultdef{tangent/bird_C_bases-evL1-w100-tan2-local}{mid_ssim}{0.891}{}{1}
\resultdef{tangent/bird_C_bases-evL1-w100-tan2-local}{n_dynamic}{44010}{}{1}
\resultdef{tangent/bird_C_bases-evL1-w100-tan2-local}{n_static}{63259}{}{1}
\resultdef{tangent/bird_C_bases-evL1-w100-tan2-local}{psnr}{32.08}{}{1}
\resultdef{tangent/bird_C_bases-evL1-w100-tan2-local}{ssim}{0.894}{}{1}
\resultdef{tangent/bird_C_bases-evL1-w100-tan2-local}{train_minutes}{110}{}{1}
\resultdef{tangent/bird_C_bases-evL1-w100-tan2risk}{iter_ms_p50}{98}{1}{3}
\resultdef{tangent/bird_C_bases-evL1-w100-tan2risk}{iter_ms_p95}{110}{2}{3}
\resultdef{tangent/bird_C_bases-evL1-w100-tan2risk}{lpips}{0.068}{0.000}{3}
\resultdef{tangent/bird_C_bases-evL1-w100-tan2risk}{mask_lpips}{0.146}{0.002}{3}
\resultdef{tangent/bird_C_bases-evL1-w100-tan2risk}{mask_psnr}{26.03}{0.13}{3}
\resultdef{tangent/bird_C_bases-evL1-w100-tan2risk}{mask_ssim}{0.749}{0.001}{3}
\resultdef{tangent/bird_C_bases-evL1-w100-tan2risk}{mid_lpips}{0.074}{0.000}{3}
\resultdef{tangent/bird_C_bases-evL1-w100-tan2risk}{mid_mask_lpips}{0.165}{0.003}{3}
\resultdef{tangent/bird_C_bases-evL1-w100-tan2risk}{mid_mask_psnr}{25.24}{0.12}{3}
\resultdef{tangent/bird_C_bases-evL1-w100-tan2risk}{mid_mask_ssim}{0.736}{0.002}{3}
\resultdef{tangent/bird_C_bases-evL1-w100-tan2risk}{mid_psnr}{31.57}{0.11}{3}
\resultdef{tangent/bird_C_bases-evL1-w100-tan2risk}{mid_ssim}{0.891}{0.001}{3}
\resultdef{tangent/bird_C_bases-evL1-w100-tan2risk}{n_dynamic}{38089}{2781}{3}
\resultdef{tangent/bird_C_bases-evL1-w100-tan2risk}{n_static}{75582}{4255}{3}
\resultdef{tangent/bird_C_bases-evL1-w100-tan2risk}{psnr}{32.21}{0.11}{3}
\resultdef{tangent/bird_C_bases-evL1-w100-tan2risk}{ssim}{0.894}{0.001}{3}
\resultdef{tangent/bird_C_bases-evL1-w100-tan2risk}{train_minutes}{44}{1}{3}
\resultdef{tangent/bird_C_bases-evL1-w100-tan4}{iter_ms_p50}{141}{2}{3}
\resultdef{tangent/bird_C_bases-evL1-w100-tan4}{iter_ms_p95}{158}{1}{3}
\resultdef{tangent/bird_C_bases-evL1-w100-tan4}{lpips}{0.068}{0.001}{3}
\resultdef{tangent/bird_C_bases-evL1-w100-tan4}{mask_lpips}{0.141}{0.002}{3}
\resultdef{tangent/bird_C_bases-evL1-w100-tan4}{mask_psnr}{25.95}{0.07}{3}
\resultdef{tangent/bird_C_bases-evL1-w100-tan4}{mask_ssim}{0.747}{0.000}{3}
\resultdef{tangent/bird_C_bases-evL1-w100-tan4}{mid_lpips}{0.074}{0.001}{3}
\resultdef{tangent/bird_C_bases-evL1-w100-tan4}{mid_mask_lpips}{0.159}{0.001}{3}
\resultdef{tangent/bird_C_bases-evL1-w100-tan4}{mid_mask_psnr}{25.10}{0.04}{3}
\resultdef{tangent/bird_C_bases-evL1-w100-tan4}{mid_mask_ssim}{0.732}{0.001}{3}
\resultdef{tangent/bird_C_bases-evL1-w100-tan4}{mid_psnr}{31.43}{0.03}{3}
\resultdef{tangent/bird_C_bases-evL1-w100-tan4}{mid_ssim}{0.889}{0.001}{3}
\resultdef{tangent/bird_C_bases-evL1-w100-tan4}{n_dynamic}{42196}{4693}{3}
\resultdef{tangent/bird_C_bases-evL1-w100-tan4}{n_static}{81300}{5222}{3}
\resultdef{tangent/bird_C_bases-evL1-w100-tan4}{psnr}{32.11}{0.03}{3}
\resultdef{tangent/bird_C_bases-evL1-w100-tan4}{ssim}{0.893}{0.000}{3}
\resultdef{tangent/bird_C_bases-evL1-w100-tan4}{train_minutes}{62}{0}{3}
\resultdef{tangent/bird_C_bases-evL1-w100-tan4-local}{iter_ms_p50}{381}{}{1}
\resultdef{tangent/bird_C_bases-evL1-w100-tan4-local}{iter_ms_p95}{504}{}{1}
\resultdef{tangent/bird_C_bases-evL1-w100-tan4-local}{lpips}{0.066}{}{1}
\resultdef{tangent/bird_C_bases-evL1-w100-tan4-local}{mask_lpips}{0.139}{}{1}
\resultdef{tangent/bird_C_bases-evL1-w100-tan4-local}{mask_psnr}{26.06}{}{1}
\resultdef{tangent/bird_C_bases-evL1-w100-tan4-local}{mask_ssim}{0.748}{}{1}
\resultdef{tangent/bird_C_bases-evL1-w100-tan4-local}{mid_lpips}{0.072}{}{1}
\resultdef{tangent/bird_C_bases-evL1-w100-tan4-local}{mid_mask_lpips}{0.156}{}{1}
\resultdef{tangent/bird_C_bases-evL1-w100-tan4-local}{mid_mask_psnr}{25.22}{}{1}
\resultdef{tangent/bird_C_bases-evL1-w100-tan4-local}{mid_mask_ssim}{0.733}{}{1}
\resultdef{tangent/bird_C_bases-evL1-w100-tan4-local}{mid_psnr}{31.50}{}{1}
\resultdef{tangent/bird_C_bases-evL1-w100-tan4-local}{mid_ssim}{0.890}{}{1}
\resultdef{tangent/bird_C_bases-evL1-w100-tan4-local}{n_dynamic}{37143}{}{1}
\resultdef{tangent/bird_C_bases-evL1-w100-tan4-local}{n_static}{78246}{}{1}
\resultdef{tangent/bird_C_bases-evL1-w100-tan4-local}{psnr}{32.19}{}{1}
\resultdef{tangent/bird_C_bases-evL1-w100-tan4-local}{ssim}{0.893}{}{1}
\resultdef{tangent/bird_C_bases-evL1-w100-tan4-local}{train_minutes}{167}{}{1}
\resultdef{tangent/bird_C_bases-evL1-w200-cat4}{iter_ms_p50}{136}{4}{3}
\resultdef{tangent/bird_C_bases-evL1-w200-cat4}{iter_ms_p95}{163}{5}{3}
\resultdef{tangent/bird_C_bases-evL1-w200-cat4}{lpips}{0.068}{0.001}{3}
\resultdef{tangent/bird_C_bases-evL1-w200-cat4}{mask_lpips}{0.146}{0.003}{3}
\resultdef{tangent/bird_C_bases-evL1-w200-cat4}{mask_psnr}{26.06}{0.07}{3}
\resultdef{tangent/bird_C_bases-evL1-w200-cat4}{mask_ssim}{0.746}{0.001}{3}
\resultdef{tangent/bird_C_bases-evL1-w200-cat4}{mid_lpips}{0.073}{0.001}{3}
\resultdef{tangent/bird_C_bases-evL1-w200-cat4}{mid_mask_lpips}{0.161}{0.002}{3}
\resultdef{tangent/bird_C_bases-evL1-w200-cat4}{mid_mask_psnr}{25.54}{0.01}{3}
\resultdef{tangent/bird_C_bases-evL1-w200-cat4}{mid_mask_ssim}{0.737}{0.000}{3}
\resultdef{tangent/bird_C_bases-evL1-w200-cat4}{mid_psnr}{31.69}{0.02}{3}
\resultdef{tangent/bird_C_bases-evL1-w200-cat4}{mid_ssim}{0.890}{0.000}{3}
\resultdef{tangent/bird_C_bases-evL1-w200-cat4}{n_dynamic}{38986}{4371}{3}
\resultdef{tangent/bird_C_bases-evL1-w200-cat4}{n_static}{65065}{5602}{3}
\resultdef{tangent/bird_C_bases-evL1-w200-cat4}{psnr}{32.18}{0.06}{3}
\resultdef{tangent/bird_C_bases-evL1-w200-cat4}{ssim}{0.893}{0.000}{3}
\resultdef{tangent/bird_C_bases-evL1-w200-cat4}{train_minutes}{60}{2}{3}
\resultdef{tangent/bird_C_bases-evL1-w200-lin1}{iter_ms_p50}{76}{1}{3}
\resultdef{tangent/bird_C_bases-evL1-w200-lin1}{iter_ms_p95}{90}{2}{3}
\resultdef{tangent/bird_C_bases-evL1-w200-lin1}{lpips}{0.074}{0.001}{3}
\resultdef{tangent/bird_C_bases-evL1-w200-lin1}{mask_lpips}{0.161}{0.002}{3}
\resultdef{tangent/bird_C_bases-evL1-w200-lin1}{mask_psnr}{25.31}{0.02}{3}
\resultdef{tangent/bird_C_bases-evL1-w200-lin1}{mask_ssim}{0.734}{0.001}{3}
\resultdef{tangent/bird_C_bases-evL1-w200-lin1}{mid_lpips}{0.083}{0.001}{3}
\resultdef{tangent/bird_C_bases-evL1-w200-lin1}{mid_mask_lpips}{0.190}{0.003}{3}
\resultdef{tangent/bird_C_bases-evL1-w200-lin1}{mid_mask_psnr}{24.19}{0.06}{3}
\resultdef{tangent/bird_C_bases-evL1-w200-lin1}{mid_mask_ssim}{0.719}{0.001}{3}
\resultdef{tangent/bird_C_bases-evL1-w200-lin1}{mid_psnr}{30.62}{0.06}{3}
\resultdef{tangent/bird_C_bases-evL1-w200-lin1}{mid_ssim}{0.888}{0.000}{3}
\resultdef{tangent/bird_C_bases-evL1-w200-lin1}{n_dynamic}{40727}{9531}{3}
\resultdef{tangent/bird_C_bases-evL1-w200-lin1}{n_static}{68311}{9532}{3}
\resultdef{tangent/bird_C_bases-evL1-w200-lin1}{psnr}{31.47}{0.04}{3}
\resultdef{tangent/bird_C_bases-evL1-w200-lin1}{ssim}{0.891}{0.000}{3}
\resultdef{tangent/bird_C_bases-evL1-w200-lin1}{train_minutes}{34}{1}{3}
\resultdef{tangent/bird_C_bases-evL1-w200-tan1}{iter_ms_p50}{83}{1}{3}
\resultdef{tangent/bird_C_bases-evL1-w200-tan1}{iter_ms_p95}{94}{2}{3}
\resultdef{tangent/bird_C_bases-evL1-w200-tan1}{lpips}{0.088}{0.001}{3}
\resultdef{tangent/bird_C_bases-evL1-w200-tan1}{mask_lpips}{0.197}{0.000}{3}
\resultdef{tangent/bird_C_bases-evL1-w200-tan1}{mask_psnr}{25.28}{0.03}{3}
\resultdef{tangent/bird_C_bases-evL1-w200-tan1}{mask_ssim}{0.745}{0.000}{3}
\resultdef{tangent/bird_C_bases-evL1-w200-tan1}{mid_lpips}{0.096}{0.001}{3}
\resultdef{tangent/bird_C_bases-evL1-w200-tan1}{mid_mask_lpips}{0.226}{0.002}{3}
\resultdef{tangent/bird_C_bases-evL1-w200-tan1}{mid_mask_psnr}{24.36}{0.06}{3}
\resultdef{tangent/bird_C_bases-evL1-w200-tan1}{mid_mask_ssim}{0.733}{0.001}{3}
\resultdef{tangent/bird_C_bases-evL1-w200-tan1}{mid_psnr}{30.68}{0.04}{3}
\resultdef{tangent/bird_C_bases-evL1-w200-tan1}{mid_ssim}{0.888}{0.000}{3}
\resultdef{tangent/bird_C_bases-evL1-w200-tan1}{n_dynamic}{33562}{858}{3}
\resultdef{tangent/bird_C_bases-evL1-w200-tan1}{n_static}{64438}{5273}{3}
\resultdef{tangent/bird_C_bases-evL1-w200-tan1}{psnr}{31.45}{0.01}{3}
\resultdef{tangent/bird_C_bases-evL1-w200-tan1}{ssim}{0.891}{0.000}{3}
\resultdef{tangent/bird_C_bases-evL1-w200-tan1}{train_minutes}{37}{1}{3}
\resultdef{tangent/bird_C_bases-evL1-w200-tan2}{iter_ms_p50}{101}{0}{3}
\resultdef{tangent/bird_C_bases-evL1-w200-tan2}{iter_ms_p95}{114}{0}{3}
\resultdef{tangent/bird_C_bases-evL1-w200-tan2}{lpips}{0.074}{0.001}{3}
\resultdef{tangent/bird_C_bases-evL1-w200-tan2}{mask_lpips}{0.169}{0.001}{3}
\resultdef{tangent/bird_C_bases-evL1-w200-tan2}{mask_psnr}{25.83}{0.08}{3}
\resultdef{tangent/bird_C_bases-evL1-w200-tan2}{mask_ssim}{0.749}{0.000}{3}
\resultdef{tangent/bird_C_bases-evL1-w200-tan2}{mid_lpips}{0.080}{0.001}{3}
\resultdef{tangent/bird_C_bases-evL1-w200-tan2}{mid_mask_lpips}{0.186}{0.003}{3}
\resultdef{tangent/bird_C_bases-evL1-w200-tan2}{mid_mask_psnr}{25.26}{0.15}{3}
\resultdef{tangent/bird_C_bases-evL1-w200-tan2}{mid_mask_ssim}{0.741}{0.000}{3}
\resultdef{tangent/bird_C_bases-evL1-w200-tan2}{mid_psnr}{31.50}{0.07}{3}
\resultdef{tangent/bird_C_bases-evL1-w200-tan2}{mid_ssim}{0.891}{0.000}{3}
\resultdef{tangent/bird_C_bases-evL1-w200-tan2}{n_dynamic}{42761}{4891}{3}
\resultdef{tangent/bird_C_bases-evL1-w200-tan2}{n_static}{65841}{3227}{3}
\resultdef{tangent/bird_C_bases-evL1-w200-tan2}{psnr}{32.01}{0.03}{3}
\resultdef{tangent/bird_C_bases-evL1-w200-tan2}{ssim}{0.894}{0.000}{3}
\resultdef{tangent/bird_C_bases-evL1-w200-tan2}{train_minutes}{45}{0}{3}
\resultdef{tangent/bird_C_bases-evL1-w200-tan2risk}{iter_ms_p50}{99}{1}{3}
\resultdef{tangent/bird_C_bases-evL1-w200-tan2risk}{iter_ms_p95}{111}{1}{3}
\resultdef{tangent/bird_C_bases-evL1-w200-tan2risk}{lpips}{0.074}{0.001}{3}
\resultdef{tangent/bird_C_bases-evL1-w200-tan2risk}{mask_lpips}{0.165}{0.001}{3}
\resultdef{tangent/bird_C_bases-evL1-w200-tan2risk}{mask_psnr}{25.85}{0.06}{3}
\resultdef{tangent/bird_C_bases-evL1-w200-tan2risk}{mask_ssim}{0.749}{0.001}{3}
\resultdef{tangent/bird_C_bases-evL1-w200-tan2risk}{mid_lpips}{0.079}{0.001}{3}
\resultdef{tangent/bird_C_bases-evL1-w200-tan2risk}{mid_mask_lpips}{0.184}{0.002}{3}
\resultdef{tangent/bird_C_bases-evL1-w200-tan2risk}{mid_mask_psnr}{25.24}{0.10}{3}
\resultdef{tangent/bird_C_bases-evL1-w200-tan2risk}{mid_mask_ssim}{0.740}{0.001}{3}
\resultdef{tangent/bird_C_bases-evL1-w200-tan2risk}{mid_psnr}{31.51}{0.02}{3}
\resultdef{tangent/bird_C_bases-evL1-w200-tan2risk}{mid_ssim}{0.891}{0.000}{3}
\resultdef{tangent/bird_C_bases-evL1-w200-tan2risk}{n_dynamic}{34251}{2795}{3}
\resultdef{tangent/bird_C_bases-evL1-w200-tan2risk}{n_static}{63657}{1070}{3}
\resultdef{tangent/bird_C_bases-evL1-w200-tan2risk}{psnr}{32.04}{0.03}{3}
\resultdef{tangent/bird_C_bases-evL1-w200-tan2risk}{ssim}{0.894}{0.000}{3}
\resultdef{tangent/bird_C_bases-evL1-w200-tan2risk}{train_minutes}{44}{0}{3}
\resultdef{tangent/bird_C_bases-evL1-w200-tan4}{iter_ms_p50}{141}{1}{3}
\resultdef{tangent/bird_C_bases-evL1-w200-tan4}{iter_ms_p95}{159}{3}{3}
\resultdef{tangent/bird_C_bases-evL1-w200-tan4}{lpips}{0.070}{0.001}{3}
\resultdef{tangent/bird_C_bases-evL1-w200-tan4}{mask_lpips}{0.150}{0.003}{3}
\resultdef{tangent/bird_C_bases-evL1-w200-tan4}{mask_psnr}{25.99}{0.13}{3}
\resultdef{tangent/bird_C_bases-evL1-w200-tan4}{mask_ssim}{0.748}{0.001}{3}
\resultdef{tangent/bird_C_bases-evL1-w200-tan4}{mid_lpips}{0.074}{0.001}{3}
\resultdef{tangent/bird_C_bases-evL1-w200-tan4}{mid_mask_lpips}{0.162}{0.003}{3}
\resultdef{tangent/bird_C_bases-evL1-w200-tan4}{mid_mask_psnr}{25.52}{0.12}{3}
\resultdef{tangent/bird_C_bases-evL1-w200-tan4}{mid_mask_ssim}{0.740}{0.001}{3}
\resultdef{tangent/bird_C_bases-evL1-w200-tan4}{mid_psnr}{31.60}{0.08}{3}
\resultdef{tangent/bird_C_bases-evL1-w200-tan4}{mid_ssim}{0.890}{0.000}{3}
\resultdef{tangent/bird_C_bases-evL1-w200-tan4}{n_dynamic}{34980}{2134}{3}
\resultdef{tangent/bird_C_bases-evL1-w200-tan4}{n_static}{79842}{11224}{3}
\resultdef{tangent/bird_C_bases-evL1-w200-tan4}{psnr}{32.05}{0.11}{3}
\resultdef{tangent/bird_C_bases-evL1-w200-tan4}{ssim}{0.892}{0.000}{3}
\resultdef{tangent/bird_C_bases-evL1-w200-tan4}{train_minutes}{62}{0}{3}
\resultdef{tangent/bird_D_bases-evL1-w100-cat4}{iter_ms_p50}{132}{0}{3}
\resultdef{tangent/bird_D_bases-evL1-w100-cat4}{iter_ms_p95}{157}{1}{3}
\resultdef{tangent/bird_D_bases-evL1-w100-cat4}{lpips}{0.095}{0.001}{3}
\resultdef{tangent/bird_D_bases-evL1-w100-cat4}{mask_lpips}{0.192}{0.002}{3}
\resultdef{tangent/bird_D_bases-evL1-w100-cat4}{mask_psnr}{23.75}{0.05}{3}
\resultdef{tangent/bird_D_bases-evL1-w100-cat4}{mask_ssim}{0.706}{0.001}{3}
\resultdef{tangent/bird_D_bases-evL1-w100-cat4}{mid_lpips}{0.106}{0.001}{3}
\resultdef{tangent/bird_D_bases-evL1-w100-cat4}{mid_mask_lpips}{0.209}{0.003}{3}
\resultdef{tangent/bird_D_bases-evL1-w100-cat4}{mid_mask_psnr}{23.69}{0.03}{3}
\resultdef{tangent/bird_D_bases-evL1-w100-cat4}{mid_mask_ssim}{0.716}{0.002}{3}
\resultdef{tangent/bird_D_bases-evL1-w100-cat4}{mid_psnr}{29.38}{0.01}{3}
\resultdef{tangent/bird_D_bases-evL1-w100-cat4}{mid_ssim}{0.871}{0.000}{3}
\resultdef{tangent/bird_D_bases-evL1-w100-cat4}{n_dynamic}{45514}{7226}{3}
\resultdef{tangent/bird_D_bases-evL1-w100-cat4}{n_static}{111492}{7418}{3}
\resultdef{tangent/bird_D_bases-evL1-w100-cat4}{psnr}{29.83}{0.05}{3}
\resultdef{tangent/bird_D_bases-evL1-w100-cat4}{ssim}{0.874}{0.000}{3}
\resultdef{tangent/bird_D_bases-evL1-w100-cat4}{train_minutes}{59}{0}{3}
\resultdef{tangent/bird_D_bases-evL1-w100-lin1}{iter_ms_p50}{74}{0}{3}
\resultdef{tangent/bird_D_bases-evL1-w100-lin1}{iter_ms_p95}{88}{0}{3}
\resultdef{tangent/bird_D_bases-evL1-w100-lin1}{lpips}{0.095}{0.001}{3}
\resultdef{tangent/bird_D_bases-evL1-w100-lin1}{mask_lpips}{0.200}{0.001}{3}
\resultdef{tangent/bird_D_bases-evL1-w100-lin1}{mask_psnr}{23.81}{0.14}{3}
\resultdef{tangent/bird_D_bases-evL1-w100-lin1}{mask_ssim}{0.702}{0.003}{3}
\resultdef{tangent/bird_D_bases-evL1-w100-lin1}{mid_lpips}{0.109}{0.002}{3}
\resultdef{tangent/bird_D_bases-evL1-w100-lin1}{mid_mask_lpips}{0.224}{0.001}{3}
\resultdef{tangent/bird_D_bases-evL1-w100-lin1}{mid_mask_psnr}{23.68}{0.07}{3}
\resultdef{tangent/bird_D_bases-evL1-w100-lin1}{mid_mask_ssim}{0.711}{0.003}{3}
\resultdef{tangent/bird_D_bases-evL1-w100-lin1}{mid_psnr}{29.47}{0.09}{3}
\resultdef{tangent/bird_D_bases-evL1-w100-lin1}{mid_ssim}{0.871}{0.001}{3}
\resultdef{tangent/bird_D_bases-evL1-w100-lin1}{n_dynamic}{58146}{11781}{3}
\resultdef{tangent/bird_D_bases-evL1-w100-lin1}{n_static}{105004}{6347}{3}
\resultdef{tangent/bird_D_bases-evL1-w100-lin1}{psnr}{30.03}{0.03}{3}
\resultdef{tangent/bird_D_bases-evL1-w100-lin1}{ssim}{0.875}{0.000}{3}
\resultdef{tangent/bird_D_bases-evL1-w100-lin1}{train_minutes}{34}{0}{3}
\resultdef{tangent/bird_D_bases-evL1-w100-tan1}{iter_ms_p50}{80}{1}{3}
\resultdef{tangent/bird_D_bases-evL1-w100-tan1}{iter_ms_p95}{90}{1}{3}
\resultdef{tangent/bird_D_bases-evL1-w100-tan1}{lpips}{0.092}{0.001}{3}
\resultdef{tangent/bird_D_bases-evL1-w100-tan1}{mask_lpips}{0.203}{0.003}{3}
\resultdef{tangent/bird_D_bases-evL1-w100-tan1}{mask_psnr}{23.91}{0.23}{3}
\resultdef{tangent/bird_D_bases-evL1-w100-tan1}{mask_ssim}{0.717}{0.003}{3}
\resultdef{tangent/bird_D_bases-evL1-w100-tan1}{mid_lpips}{0.105}{0.002}{3}
\resultdef{tangent/bird_D_bases-evL1-w100-tan1}{mid_mask_lpips}{0.227}{0.003}{3}
\resultdef{tangent/bird_D_bases-evL1-w100-tan1}{mid_mask_psnr}{23.79}{0.28}{3}
\resultdef{tangent/bird_D_bases-evL1-w100-tan1}{mid_mask_ssim}{0.723}{0.004}{3}
\resultdef{tangent/bird_D_bases-evL1-w100-tan1}{mid_psnr}{29.51}{0.16}{3}
\resultdef{tangent/bird_D_bases-evL1-w100-tan1}{mid_ssim}{0.876}{0.001}{3}
\resultdef{tangent/bird_D_bases-evL1-w100-tan1}{n_dynamic}{45504}{2550}{3}
\resultdef{tangent/bird_D_bases-evL1-w100-tan1}{n_static}{94356}{4034}{3}
\resultdef{tangent/bird_D_bases-evL1-w100-tan1}{psnr}{30.13}{0.12}{3}
\resultdef{tangent/bird_D_bases-evL1-w100-tan1}{ssim}{0.880}{0.000}{3}
\resultdef{tangent/bird_D_bases-evL1-w100-tan1}{train_minutes}{36}{0}{3}
\resultdef{tangent/bird_D_bases-evL1-w200-cat4}{iter_ms_p50}{135}{1}{3}
\resultdef{tangent/bird_D_bases-evL1-w200-cat4}{iter_ms_p95}{161}{2}{3}
\resultdef{tangent/bird_D_bases-evL1-w200-cat4}{lpips}{0.097}{0.002}{3}
\resultdef{tangent/bird_D_bases-evL1-w200-cat4}{mask_lpips}{0.200}{0.002}{3}
\resultdef{tangent/bird_D_bases-evL1-w200-cat4}{mask_psnr}{23.93}{0.07}{3}
\resultdef{tangent/bird_D_bases-evL1-w200-cat4}{mask_ssim}{0.705}{0.003}{3}
\resultdef{tangent/bird_D_bases-evL1-w200-cat4}{mid_lpips}{0.108}{0.002}{3}
\resultdef{tangent/bird_D_bases-evL1-w200-cat4}{mid_mask_lpips}{0.215}{0.004}{3}
\resultdef{tangent/bird_D_bases-evL1-w200-cat4}{mid_mask_psnr}{24.19}{0.07}{3}
\resultdef{tangent/bird_D_bases-evL1-w200-cat4}{mid_mask_ssim}{0.720}{0.002}{3}
\resultdef{tangent/bird_D_bases-evL1-w200-cat4}{mid_psnr}{29.61}{0.02}{3}
\resultdef{tangent/bird_D_bases-evL1-w200-cat4}{mid_ssim}{0.870}{0.000}{3}
\resultdef{tangent/bird_D_bases-evL1-w200-cat4}{n_dynamic}{56133}{11553}{3}
\resultdef{tangent/bird_D_bases-evL1-w200-cat4}{n_static}{105444}{15372}{3}
\resultdef{tangent/bird_D_bases-evL1-w200-cat4}{psnr}{29.93}{0.08}{3}
\resultdef{tangent/bird_D_bases-evL1-w200-cat4}{ssim}{0.873}{0.001}{3}
\resultdef{tangent/bird_D_bases-evL1-w200-cat4}{train_minutes}{60}{0}{3}
\resultdef{tangent/bird_D_bases-evL1-w200-lin1}{iter_ms_p50}{76}{1}{3}
\resultdef{tangent/bird_D_bases-evL1-w200-lin1}{iter_ms_p95}{89}{1}{3}
\resultdef{tangent/bird_D_bases-evL1-w200-lin1}{lpips}{0.105}{0.001}{3}
\resultdef{tangent/bird_D_bases-evL1-w200-lin1}{mask_lpips}{0.214}{0.003}{3}
\resultdef{tangent/bird_D_bases-evL1-w200-lin1}{mask_psnr}{23.57}{0.01}{3}
\resultdef{tangent/bird_D_bases-evL1-w200-lin1}{mask_ssim}{0.697}{0.001}{3}
\resultdef{tangent/bird_D_bases-evL1-w200-lin1}{mid_lpips}{0.117}{0.002}{3}
\resultdef{tangent/bird_D_bases-evL1-w200-lin1}{mid_mask_lpips}{0.229}{0.002}{3}
\resultdef{tangent/bird_D_bases-evL1-w200-lin1}{mid_mask_psnr}{23.71}{0.08}{3}
\resultdef{tangent/bird_D_bases-evL1-w200-lin1}{mid_mask_ssim}{0.714}{0.001}{3}
\resultdef{tangent/bird_D_bases-evL1-w200-lin1}{mid_psnr}{29.14}{0.08}{3}
\resultdef{tangent/bird_D_bases-evL1-w200-lin1}{mid_ssim}{0.868}{0.001}{3}
\resultdef{tangent/bird_D_bases-evL1-w200-lin1}{n_dynamic}{52577}{8648}{3}
\resultdef{tangent/bird_D_bases-evL1-w200-lin1}{n_static}{107821}{15177}{3}
\resultdef{tangent/bird_D_bases-evL1-w200-lin1}{psnr}{29.51}{0.06}{3}
\resultdef{tangent/bird_D_bases-evL1-w200-lin1}{ssim}{0.871}{0.001}{3}
\resultdef{tangent/bird_D_bases-evL1-w200-lin1}{train_minutes}{34}{0}{3}
\resultdef{tangent/bird_D_bases-evL1-w200-tan1}{iter_ms_p50}{85}{1}{3}
\resultdef{tangent/bird_D_bases-evL1-w200-tan1}{iter_ms_p95}{96}{2}{3}
\resultdef{tangent/bird_D_bases-evL1-w200-tan1}{lpips}{0.108}{0.001}{3}
\resultdef{tangent/bird_D_bases-evL1-w200-tan1}{mask_lpips}{0.239}{0.003}{3}
\resultdef{tangent/bird_D_bases-evL1-w200-tan1}{mask_psnr}{23.45}{0.23}{3}
\resultdef{tangent/bird_D_bases-evL1-w200-tan1}{mask_ssim}{0.717}{0.002}{3}
\resultdef{tangent/bird_D_bases-evL1-w200-tan1}{mid_lpips}{0.122}{0.001}{3}
\resultdef{tangent/bird_D_bases-evL1-w200-tan1}{mid_mask_lpips}{0.261}{0.006}{3}
\resultdef{tangent/bird_D_bases-evL1-w200-tan1}{mid_mask_psnr}{23.70}{0.23}{3}
\resultdef{tangent/bird_D_bases-evL1-w200-tan1}{mid_mask_ssim}{0.724}{0.003}{3}
\resultdef{tangent/bird_D_bases-evL1-w200-tan1}{mid_psnr}{29.13}{0.16}{3}
\resultdef{tangent/bird_D_bases-evL1-w200-tan1}{mid_ssim}{0.872}{0.001}{3}
\resultdef{tangent/bird_D_bases-evL1-w200-tan1}{n_dynamic}{42154}{2240}{3}
\resultdef{tangent/bird_D_bases-evL1-w200-tan1}{n_static}{98150}{4760}{3}
\resultdef{tangent/bird_D_bases-evL1-w200-tan1}{psnr}{29.49}{0.15}{3}
\resultdef{tangent/bird_D_bases-evL1-w200-tan1}{ssim}{0.877}{0.001}{3}
\resultdef{tangent/bird_D_bases-evL1-w200-tan1}{train_minutes}{37}{0}{3}
\resultdef{tangent/main__bird_C_bases-evL1-drop10}{iter_ms_p50}{86}{}{1}
\resultdef{tangent/main__bird_C_bases-evL1-drop10}{iter_ms_p95}{101}{}{1}
\resultdef{tangent/main__bird_C_bases-evL1-drop10}{lpips}{0.075}{}{1}
\resultdef{tangent/main__bird_C_bases-evL1-drop10}{mask_lpips}{0.160}{}{1}
\resultdef{tangent/main__bird_C_bases-evL1-drop10}{mask_psnr}{24.95}{}{1}
\resultdef{tangent/main__bird_C_bases-evL1-drop10}{mask_ssim}{0.736}{}{1}
\resultdef{tangent/main__bird_C_bases-evL1-drop10}{mid_lpips}{0.083}{}{1}
\resultdef{tangent/main__bird_C_bases-evL1-drop10}{mid_mask_lpips}{0.183}{}{1}
\resultdef{tangent/main__bird_C_bases-evL1-drop10}{mid_mask_psnr}{23.69}{}{1}
\resultdef{tangent/main__bird_C_bases-evL1-drop10}{mid_mask_ssim}{0.717}{}{1}
\resultdef{tangent/main__bird_C_bases-evL1-drop10}{mid_psnr}{30.26}{}{1}
\resultdef{tangent/main__bird_C_bases-evL1-drop10}{mid_ssim}{0.887}{}{1}
\resultdef{tangent/main__bird_C_bases-evL1-drop10}{n_dynamic}{32750}{}{1}
\resultdef{tangent/main__bird_C_bases-evL1-drop10}{n_static}{97158}{}{1}
\resultdef{tangent/main__bird_C_bases-evL1-drop10}{psnr}{31.22}{}{1}
\resultdef{tangent/main__bird_C_bases-evL1-drop10}{ssim}{0.891}{}{1}
\resultdef{tangent/main__bird_C_bases-evL1-drop10}{train_minutes}{38}{}{1}
\resultdef{tangent/main__bird_C_bases-evhuberanchor}{iter_ms_p50}{207}{}{1}
\resultdef{tangent/main__bird_C_bases-evhuberanchor}{iter_ms_p95}{340}{}{1}
\resultdef{tangent/main__bird_C_bases-evhuberanchor}{lpips}{0.063}{}{1}
\resultdef{tangent/main__bird_C_bases-evhuberanchor}{mask_lpips}{0.138}{}{1}
\resultdef{tangent/main__bird_C_bases-evhuberanchor}{mask_psnr}{26.00}{}{1}
\resultdef{tangent/main__bird_C_bases-evhuberanchor}{mask_ssim}{0.741}{}{1}
\resultdef{tangent/main__bird_C_bases-evhuberanchor}{mid_lpips}{0.073}{}{1}
\resultdef{tangent/main__bird_C_bases-evhuberanchor}{mid_mask_lpips}{0.168}{}{1}
\resultdef{tangent/main__bird_C_bases-evhuberanchor}{mid_mask_psnr}{24.80}{}{1}
\resultdef{tangent/main__bird_C_bases-evhuberanchor}{mid_mask_ssim}{0.721}{}{1}
\resultdef{tangent/main__bird_C_bases-evhuberanchor}{mid_psnr}{31.56}{}{1}
\resultdef{tangent/main__bird_C_bases-evhuberanchor}{mid_ssim}{0.891}{}{1}
\resultdef{tangent/main__bird_C_bases-evhuberanchor}{n_dynamic}{37244}{}{1}
\resultdef{tangent/main__bird_C_bases-evhuberanchor}{n_static}{70352}{}{1}
\resultdef{tangent/main__bird_C_bases-evhuberanchor}{psnr}{32.51}{}{1}
\resultdef{tangent/main__bird_C_bases-evhuberanchor}{ssim}{0.895}{}{1}
\resultdef{tangent/main__bird_C_bases-evhuberanchor}{train_minutes}{94}{}{1}
\resultdef{tangent2/bird_D_T1_tangent_fast_audit300}{iter_ms_p50}{9}{}{1}
\resultdef{tangent2/bird_D_T1_tangent_fast_audit300}{iter_ms_p95}{1623}{}{1}
\resultdef{tangent2/bird_D_T1_tangent_fast_audit300}{lpips}{0.236}{}{1}
\resultdef{tangent2/bird_D_T1_tangent_fast_audit300}{mask_lpips}{0.427}{}{1}
\resultdef{tangent2/bird_D_T1_tangent_fast_audit300}{mask_psnr}{19.24}{}{1}
\resultdef{tangent2/bird_D_T1_tangent_fast_audit300}{mask_ssim}{0.701}{}{1}
\resultdef{tangent2/bird_D_T1_tangent_fast_audit300}{mid_lpips}{0.240}{}{1}
\resultdef{tangent2/bird_D_T1_tangent_fast_audit300}{mid_mask_lpips}{0.418}{}{1}
\resultdef{tangent2/bird_D_T1_tangent_fast_audit300}{mid_mask_psnr}{19.09}{}{1}
\resultdef{tangent2/bird_D_T1_tangent_fast_audit300}{mid_mask_ssim}{0.706}{}{1}
\resultdef{tangent2/bird_D_T1_tangent_fast_audit300}{mid_psnr}{23.95}{}{1}
\resultdef{tangent2/bird_D_T1_tangent_fast_audit300}{mid_ssim}{0.842}{}{1}
\resultdef{tangent2/bird_D_T1_tangent_fast_audit300}{n_dynamic}{1053}{}{1}
\resultdef{tangent2/bird_D_T1_tangent_fast_audit300}{n_static}{9129}{}{1}
\resultdef{tangent2/bird_D_T1_tangent_fast_audit300}{psnr}{24.30}{}{1}
\resultdef{tangent2/bird_D_T1_tangent_fast_audit300}{ssim}{0.844}{}{1}
\resultdef{tangent2/bird_D_T1_tangent_fast_audit300}{train_minutes}{1}{}{1}
\resultdef{tangent2/bird_D_T1_tangent_sw_guarddiag260}{iter_ms_p50}{4}{}{1}
\resultdef{tangent2/bird_D_T1_tangent_sw_guarddiag260}{iter_ms_p95}{17}{}{1}
\resultdef{tangent2/bird_D_T1_tangent_sw_guarddiag260}{lpips}{0.248}{}{1}
\resultdef{tangent2/bird_D_T1_tangent_sw_guarddiag260}{mask_lpips}{0.438}{}{1}
\resultdef{tangent2/bird_D_T1_tangent_sw_guarddiag260}{mask_psnr}{18.74}{}{1}
\resultdef{tangent2/bird_D_T1_tangent_sw_guarddiag260}{mask_ssim}{0.697}{}{1}
\resultdef{tangent2/bird_D_T1_tangent_sw_guarddiag260}{mid_lpips}{0.253}{}{1}
\resultdef{tangent2/bird_D_T1_tangent_sw_guarddiag260}{mid_mask_lpips}{0.431}{}{1}
\resultdef{tangent2/bird_D_T1_tangent_sw_guarddiag260}{mid_mask_psnr}{18.64}{}{1}
\resultdef{tangent2/bird_D_T1_tangent_sw_guarddiag260}{mid_mask_ssim}{0.703}{}{1}
\resultdef{tangent2/bird_D_T1_tangent_sw_guarddiag260}{mid_psnr}{22.84}{}{1}
\resultdef{tangent2/bird_D_T1_tangent_sw_guarddiag260}{mid_ssim}{0.837}{}{1}
\resultdef{tangent2/bird_D_T1_tangent_sw_guarddiag260}{n_dynamic}{971}{}{1}
\resultdef{tangent2/bird_D_T1_tangent_sw_guarddiag260}{n_static}{9360}{}{1}
\resultdef{tangent2/bird_D_T1_tangent_sw_guarddiag260}{psnr}{23.22}{}{1}
\resultdef{tangent2/bird_D_T1_tangent_sw_guarddiag260}{ssim}{0.840}{}{1}
\resultdef{tangent2/bird_D_T1_tangent_sw_guarddiag260}{train_minutes}{0}{}{1}
\resultdef{tangent2/bird_D_T2_w01_shoff_audit300}{iter_ms_p50}{8}{}{1}
\resultdef{tangent2/bird_D_T2_w01_shoff_audit300}{iter_ms_p95}{140}{}{1}
\resultdef{tangent2/bird_D_T2_w01_shoff_audit300}{lpips}{0.235}{}{1}
\resultdef{tangent2/bird_D_T2_w01_shoff_audit300}{mask_lpips}{0.426}{}{1}
\resultdef{tangent2/bird_D_T2_w01_shoff_audit300}{mask_psnr}{19.25}{}{1}
\resultdef{tangent2/bird_D_T2_w01_shoff_audit300}{mask_ssim}{0.701}{}{1}
\resultdef{tangent2/bird_D_T2_w01_shoff_audit300}{mid_lpips}{0.240}{}{1}
\resultdef{tangent2/bird_D_T2_w01_shoff_audit300}{mid_mask_lpips}{0.418}{}{1}
\resultdef{tangent2/bird_D_T2_w01_shoff_audit300}{mid_mask_psnr}{19.11}{}{1}
\resultdef{tangent2/bird_D_T2_w01_shoff_audit300}{mid_mask_ssim}{0.707}{}{1}
\resultdef{tangent2/bird_D_T2_w01_shoff_audit300}{mid_psnr}{23.96}{}{1}
\resultdef{tangent2/bird_D_T2_w01_shoff_audit300}{mid_ssim}{0.843}{}{1}
\resultdef{tangent2/bird_D_T2_w01_shoff_audit300}{n_dynamic}{991}{}{1}
\resultdef{tangent2/bird_D_T2_w01_shoff_audit300}{n_static}{9293}{}{1}
\resultdef{tangent2/bird_D_T2_w01_shoff_audit300}{psnr}{24.31}{}{1}
\resultdef{tangent2/bird_D_T2_w01_shoff_audit300}{ssim}{0.844}{}{1}
\resultdef{tangent2/bird_D_T2_w01_shoff_audit300}{train_minutes}{0}{}{1}
\resultdef{tangent2/bird_D_T2_w01_shoff_sh3_audit300}{iter_ms_p50}{11}{}{1}
\resultdef{tangent2/bird_D_T2_w01_shoff_sh3_audit300}{iter_ms_p95}{171}{}{1}
\resultdef{tangent2/bird_D_T2_w01_shoff_sh3_audit300}{lpips}{0.229}{}{1}
\resultdef{tangent2/bird_D_T2_w01_shoff_sh3_audit300}{mask_lpips}{0.420}{}{1}
\resultdef{tangent2/bird_D_T2_w01_shoff_sh3_audit300}{mask_psnr}{19.31}{}{1}
\resultdef{tangent2/bird_D_T2_w01_shoff_sh3_audit300}{mask_ssim}{0.702}{}{1}
\resultdef{tangent2/bird_D_T2_w01_shoff_sh3_audit300}{mid_lpips}{0.234}{}{1}
\resultdef{tangent2/bird_D_T2_w01_shoff_sh3_audit300}{mid_mask_lpips}{0.413}{}{1}
\resultdef{tangent2/bird_D_T2_w01_shoff_sh3_audit300}{mid_mask_psnr}{19.15}{}{1}
\resultdef{tangent2/bird_D_T2_w01_shoff_sh3_audit300}{mid_mask_ssim}{0.708}{}{1}
\resultdef{tangent2/bird_D_T2_w01_shoff_sh3_audit300}{mid_psnr}{24.22}{}{1}
\resultdef{tangent2/bird_D_T2_w01_shoff_sh3_audit300}{mid_ssim}{0.846}{}{1}
\resultdef{tangent2/bird_D_T2_w01_shoff_sh3_audit300}{n_dynamic}{899}{}{1}
\resultdef{tangent2/bird_D_T2_w01_shoff_sh3_audit300}{n_static}{10099}{}{1}
\resultdef{tangent2/bird_D_T2_w01_shoff_sh3_audit300}{psnr}{24.57}{}{1}
\resultdef{tangent2/bird_D_T2_w01_shoff_sh3_audit300}{ssim}{0.847}{}{1}
\resultdef{tangent2/bird_D_T2_w01_shoff_sh3_audit300}{train_minutes}{0}{}{1}
\resultdef{tangent2/bird_D_T2_w01_shon_audit300}{iter_ms_p50}{7}{}{1}
\resultdef{tangent2/bird_D_T2_w01_shon_audit300}{iter_ms_p95}{116}{}{1}
\resultdef{tangent2/bird_D_T2_w01_shon_audit300}{lpips}{0.236}{}{1}
\resultdef{tangent2/bird_D_T2_w01_shon_audit300}{mask_lpips}{0.426}{}{1}
\resultdef{tangent2/bird_D_T2_w01_shon_audit300}{mask_psnr}{19.26}{}{1}
\resultdef{tangent2/bird_D_T2_w01_shon_audit300}{mask_ssim}{0.701}{}{1}
\resultdef{tangent2/bird_D_T2_w01_shon_audit300}{mid_lpips}{0.240}{}{1}
\resultdef{tangent2/bird_D_T2_w01_shon_audit300}{mid_mask_lpips}{0.418}{}{1}
\resultdef{tangent2/bird_D_T2_w01_shon_audit300}{mid_mask_psnr}{19.12}{}{1}
\resultdef{tangent2/bird_D_T2_w01_shon_audit300}{mid_mask_ssim}{0.707}{}{1}
\resultdef{tangent2/bird_D_T2_w01_shon_audit300}{mid_psnr}{24.07}{}{1}
\resultdef{tangent2/bird_D_T2_w01_shon_audit300}{mid_ssim}{0.843}{}{1}
\resultdef{tangent2/bird_D_T2_w01_shon_audit300}{n_dynamic}{972}{}{1}
\resultdef{tangent2/bird_D_T2_w01_shon_audit300}{n_static}{9404}{}{1}
\resultdef{tangent2/bird_D_T2_w01_shon_audit300}{psnr}{24.42}{}{1}
\resultdef{tangent2/bird_D_T2_w01_shon_audit300}{ssim}{0.845}{}{1}
\resultdef{tangent2/bird_D_T2_w01_shon_audit300}{train_minutes}{0}{}{1}
\resultdef{tangent2/bird_D_T2_w01_shon_sh3_audit300}{iter_ms_p50}{10}{}{1}
\resultdef{tangent2/bird_D_T2_w01_shon_sh3_audit300}{iter_ms_p95}{174}{}{1}
\resultdef{tangent2/bird_D_T2_w01_shon_sh3_audit300}{lpips}{0.230}{}{1}
\resultdef{tangent2/bird_D_T2_w01_shon_sh3_audit300}{mask_lpips}{0.420}{}{1}
\resultdef{tangent2/bird_D_T2_w01_shon_sh3_audit300}{mask_psnr}{19.30}{}{1}
\resultdef{tangent2/bird_D_T2_w01_shon_sh3_audit300}{mask_ssim}{0.702}{}{1}
\resultdef{tangent2/bird_D_T2_w01_shon_sh3_audit300}{mid_lpips}{0.234}{}{1}
\resultdef{tangent2/bird_D_T2_w01_shon_sh3_audit300}{mid_mask_lpips}{0.413}{}{1}
\resultdef{tangent2/bird_D_T2_w01_shon_sh3_audit300}{mid_mask_psnr}{19.16}{}{1}
\resultdef{tangent2/bird_D_T2_w01_shon_sh3_audit300}{mid_mask_ssim}{0.709}{}{1}
\resultdef{tangent2/bird_D_T2_w01_shon_sh3_audit300}{mid_psnr}{24.22}{}{1}
\resultdef{tangent2/bird_D_T2_w01_shon_sh3_audit300}{mid_ssim}{0.846}{}{1}
\resultdef{tangent2/bird_D_T2_w01_shon_sh3_audit300}{n_dynamic}{898}{}{1}
\resultdef{tangent2/bird_D_T2_w01_shon_sh3_audit300}{n_static}{10031}{}{1}
\resultdef{tangent2/bird_D_T2_w01_shon_sh3_audit300}{psnr}{24.57}{}{1}
\resultdef{tangent2/bird_D_T2_w01_shon_sh3_audit300}{ssim}{0.847}{}{1}
\resultdef{tangent2/bird_D_T2_w01_shon_sh3_audit300}{train_minutes}{0}{}{1}
\resultdef{tangent2/bird_D_T2_w10_shoff_audit300}{iter_ms_p50}{7}{}{1}
\resultdef{tangent2/bird_D_T2_w10_shoff_audit300}{iter_ms_p95}{115}{}{1}
\resultdef{tangent2/bird_D_T2_w10_shoff_audit300}{lpips}{0.236}{}{1}
\resultdef{tangent2/bird_D_T2_w10_shoff_audit300}{mask_lpips}{0.425}{}{1}
\resultdef{tangent2/bird_D_T2_w10_shoff_audit300}{mask_psnr}{19.24}{}{1}
\resultdef{tangent2/bird_D_T2_w10_shoff_audit300}{mask_ssim}{0.701}{}{1}
\resultdef{tangent2/bird_D_T2_w10_shoff_audit300}{mid_lpips}{0.240}{}{1}
\resultdef{tangent2/bird_D_T2_w10_shoff_audit300}{mid_mask_lpips}{0.417}{}{1}
\resultdef{tangent2/bird_D_T2_w10_shoff_audit300}{mid_mask_psnr}{19.13}{}{1}
\resultdef{tangent2/bird_D_T2_w10_shoff_audit300}{mid_mask_ssim}{0.707}{}{1}
\resultdef{tangent2/bird_D_T2_w10_shoff_audit300}{mid_psnr}{23.95}{}{1}
\resultdef{tangent2/bird_D_T2_w10_shoff_audit300}{mid_ssim}{0.842}{}{1}
\resultdef{tangent2/bird_D_T2_w10_shoff_audit300}{n_dynamic}{982}{}{1}
\resultdef{tangent2/bird_D_T2_w10_shoff_audit300}{n_static}{9059}{}{1}
\resultdef{tangent2/bird_D_T2_w10_shoff_audit300}{psnr}{24.29}{}{1}
\resultdef{tangent2/bird_D_T2_w10_shoff_audit300}{ssim}{0.844}{}{1}
\resultdef{tangent2/bird_D_T2_w10_shoff_audit300}{train_minutes}{0}{}{1}
\resultdef{tangent2/bird_D_T2_w10_shoff_sh3_audit300}{iter_ms_p50}{11}{}{1}
\resultdef{tangent2/bird_D_T2_w10_shoff_sh3_audit300}{iter_ms_p95}{179}{}{1}
\resultdef{tangent2/bird_D_T2_w10_shoff_sh3_audit300}{lpips}{0.231}{}{1}
\resultdef{tangent2/bird_D_T2_w10_shoff_sh3_audit300}{mask_lpips}{0.420}{}{1}
\resultdef{tangent2/bird_D_T2_w10_shoff_sh3_audit300}{mask_psnr}{19.34}{}{1}
\resultdef{tangent2/bird_D_T2_w10_shoff_sh3_audit300}{mask_ssim}{0.703}{}{1}
\resultdef{tangent2/bird_D_T2_w10_shoff_sh3_audit300}{mid_lpips}{0.236}{}{1}
\resultdef{tangent2/bird_D_T2_w10_shoff_sh3_audit300}{mid_mask_lpips}{0.413}{}{1}
\resultdef{tangent2/bird_D_T2_w10_shoff_sh3_audit300}{mid_mask_psnr}{19.19}{}{1}
\resultdef{tangent2/bird_D_T2_w10_shoff_sh3_audit300}{mid_mask_ssim}{0.709}{}{1}
\resultdef{tangent2/bird_D_T2_w10_shoff_sh3_audit300}{mid_psnr}{24.18}{}{1}
\resultdef{tangent2/bird_D_T2_w10_shoff_sh3_audit300}{mid_ssim}{0.845}{}{1}
\resultdef{tangent2/bird_D_T2_w10_shoff_sh3_audit300}{n_dynamic}{920}{}{1}
\resultdef{tangent2/bird_D_T2_w10_shoff_sh3_audit300}{n_static}{9813}{}{1}
\resultdef{tangent2/bird_D_T2_w10_shoff_sh3_audit300}{psnr}{24.54}{}{1}
\resultdef{tangent2/bird_D_T2_w10_shoff_sh3_audit300}{ssim}{0.847}{}{1}
\resultdef{tangent2/bird_D_T2_w10_shoff_sh3_audit300}{train_minutes}{0}{}{1}
\resultdef{tangent2/bird_D_T2_w10_shon}{iter_ms_p50}{140}{}{1}
\resultdef{tangent2/bird_D_T2_w10_shon}{iter_ms_p95}{258}{}{1}
\resultdef{tangent2/bird_D_T2_w10_shon}{lpips}{0.097}{}{1}
\resultdef{tangent2/bird_D_T2_w10_shon}{mask_lpips}{0.204}{}{1}
\resultdef{tangent2/bird_D_T2_w10_shon}{mask_psnr}{22.98}{}{1}
\resultdef{tangent2/bird_D_T2_w10_shon}{mask_ssim}{0.705}{}{1}
\resultdef{tangent2/bird_D_T2_w10_shon}{mid_lpips}{0.111}{}{1}
\resultdef{tangent2/bird_D_T2_w10_shon}{mid_mask_lpips}{0.229}{}{1}
\resultdef{tangent2/bird_D_T2_w10_shon}{mid_mask_psnr}{22.51}{}{1}
\resultdef{tangent2/bird_D_T2_w10_shon}{mid_mask_ssim}{0.710}{}{1}
\resultdef{tangent2/bird_D_T2_w10_shon}{mid_psnr}{28.10}{}{1}
\resultdef{tangent2/bird_D_T2_w10_shon}{mid_ssim}{0.871}{}{1}
\resultdef{tangent2/bird_D_T2_w10_shon}{n_dynamic}{55104}{}{1}
\resultdef{tangent2/bird_D_T2_w10_shon}{n_static}{115946}{}{1}
\resultdef{tangent2/bird_D_T2_w10_shon}{psnr}{28.94}{}{1}
\resultdef{tangent2/bird_D_T2_w10_shon}{ssim}{0.876}{}{1}
\resultdef{tangent2/bird_D_T2_w10_shon}{train_minutes}{69}{}{1}
\resultdef{tangent2/bird_D_T2_w10_shon_audit300}{iter_ms_p50}{8}{}{1}
\resultdef{tangent2/bird_D_T2_w10_shon_audit300}{iter_ms_p95}{132}{}{1}
\resultdef{tangent2/bird_D_T2_w10_shon_audit300}{lpips}{0.237}{}{1}
\resultdef{tangent2/bird_D_T2_w10_shon_audit300}{mask_lpips}{0.426}{}{1}
\resultdef{tangent2/bird_D_T2_w10_shon_audit300}{mask_psnr}{19.25}{}{1}
\resultdef{tangent2/bird_D_T2_w10_shon_audit300}{mask_ssim}{0.701}{}{1}
\resultdef{tangent2/bird_D_T2_w10_shon_audit300}{mid_lpips}{0.242}{}{1}
\resultdef{tangent2/bird_D_T2_w10_shon_audit300}{mid_mask_lpips}{0.419}{}{1}
\resultdef{tangent2/bird_D_T2_w10_shon_audit300}{mid_mask_psnr}{19.13}{}{1}
\resultdef{tangent2/bird_D_T2_w10_shon_audit300}{mid_mask_ssim}{0.707}{}{1}
\resultdef{tangent2/bird_D_T2_w10_shon_audit300}{mid_psnr}{24.02}{}{1}
\resultdef{tangent2/bird_D_T2_w10_shon_audit300}{mid_ssim}{0.843}{}{1}
\resultdef{tangent2/bird_D_T2_w10_shon_audit300}{n_dynamic}{983}{}{1}
\resultdef{tangent2/bird_D_T2_w10_shon_audit300}{n_static}{9158}{}{1}
\resultdef{tangent2/bird_D_T2_w10_shon_audit300}{psnr}{24.37}{}{1}
\resultdef{tangent2/bird_D_T2_w10_shon_audit300}{ssim}{0.844}{}{1}
\resultdef{tangent2/bird_D_T2_w10_shon_audit300}{train_minutes}{0}{}{1}
\resultdef{tangent2/bird_D_T2_w10_shon_sh3_audit300}{iter_ms_p50}{10}{}{1}
\resultdef{tangent2/bird_D_T2_w10_shon_sh3_audit300}{iter_ms_p95}{179}{}{1}
\resultdef{tangent2/bird_D_T2_w10_shon_sh3_audit300}{lpips}{0.232}{}{1}
\resultdef{tangent2/bird_D_T2_w10_shon_sh3_audit300}{mask_lpips}{0.421}{}{1}
\resultdef{tangent2/bird_D_T2_w10_shon_sh3_audit300}{mask_psnr}{19.33}{}{1}
\resultdef{tangent2/bird_D_T2_w10_shon_sh3_audit300}{mask_ssim}{0.702}{}{1}
\resultdef{tangent2/bird_D_T2_w10_shon_sh3_audit300}{mid_lpips}{0.236}{}{1}
\resultdef{tangent2/bird_D_T2_w10_shon_sh3_audit300}{mid_mask_lpips}{0.413}{}{1}
\resultdef{tangent2/bird_D_T2_w10_shon_sh3_audit300}{mid_mask_psnr}{19.18}{}{1}
\resultdef{tangent2/bird_D_T2_w10_shon_sh3_audit300}{mid_mask_ssim}{0.709}{}{1}
\resultdef{tangent2/bird_D_T2_w10_shon_sh3_audit300}{mid_psnr}{24.15}{}{1}
\resultdef{tangent2/bird_D_T2_w10_shon_sh3_audit300}{mid_ssim}{0.845}{}{1}
\resultdef{tangent2/bird_D_T2_w10_shon_sh3_audit300}{n_dynamic}{908}{}{1}
\resultdef{tangent2/bird_D_T2_w10_shon_sh3_audit300}{n_static}{9850}{}{1}
\resultdef{tangent2/bird_D_T2_w10_shon_sh3_audit300}{psnr}{24.51}{}{1}
\resultdef{tangent2/bird_D_T2_w10_shon_sh3_audit300}{ssim}{0.847}{}{1}
\resultdef{tangent2/bird_D_T2_w10_shon_sh3_audit300}{train_minutes}{0}{}{1}
\resultdef{tangent2/bird_D_T3_magnitude}{iter_ms_p50}{142}{}{1}
\resultdef{tangent2/bird_D_T3_magnitude}{iter_ms_p95}{259}{}{1}
\resultdef{tangent2/bird_D_T3_magnitude}{lpips}{0.101}{}{1}
\resultdef{tangent2/bird_D_T3_magnitude}{mask_lpips}{0.209}{}{1}
\resultdef{tangent2/bird_D_T3_magnitude}{mask_psnr}{22.70}{}{1}
\resultdef{tangent2/bird_D_T3_magnitude}{mask_ssim}{0.697}{}{1}
\resultdef{tangent2/bird_D_T3_magnitude}{mid_lpips}{0.116}{}{1}
\resultdef{tangent2/bird_D_T3_magnitude}{mid_mask_lpips}{0.232}{}{1}
\resultdef{tangent2/bird_D_T3_magnitude}{mid_mask_psnr}{22.35}{}{1}
\resultdef{tangent2/bird_D_T3_magnitude}{mid_mask_ssim}{0.706}{}{1}
\resultdef{tangent2/bird_D_T3_magnitude}{mid_psnr}{28.04}{}{1}
\resultdef{tangent2/bird_D_T3_magnitude}{mid_ssim}{0.869}{}{1}
\resultdef{tangent2/bird_D_T3_magnitude}{n_dynamic}{44443}{}{1}
\resultdef{tangent2/bird_D_T3_magnitude}{n_static}{121467}{}{1}
\resultdef{tangent2/bird_D_T3_magnitude}{psnr}{28.76}{}{1}
\resultdef{tangent2/bird_D_T3_magnitude}{ssim}{0.874}{}{1}
\resultdef{tangent2/bird_D_T3_magnitude}{train_minutes}{70}{}{1}
\resultdef{tangent2/bird_D_T3_reason}{iter_ms_p50}{108}{}{1}
\resultdef{tangent2/bird_D_T3_reason}{iter_ms_p95}{194}{}{1}
\resultdef{tangent2/bird_D_T3_reason}{lpips}{0.103}{}{1}
\resultdef{tangent2/bird_D_T3_reason}{mask_lpips}{0.208}{}{1}
\resultdef{tangent2/bird_D_T3_reason}{mask_psnr}{22.74}{}{1}
\resultdef{tangent2/bird_D_T3_reason}{mask_ssim}{0.695}{}{1}
\resultdef{tangent2/bird_D_T3_reason}{mid_lpips}{0.119}{}{1}
\resultdef{tangent2/bird_D_T3_reason}{mid_mask_lpips}{0.237}{}{1}
\resultdef{tangent2/bird_D_T3_reason}{mid_mask_psnr}{22.31}{}{1}
\resultdef{tangent2/bird_D_T3_reason}{mid_mask_ssim}{0.701}{}{1}
\resultdef{tangent2/bird_D_T3_reason}{mid_psnr}{27.95}{}{1}
\resultdef{tangent2/bird_D_T3_reason}{mid_ssim}{0.867}{}{1}
\resultdef{tangent2/bird_D_T3_reason}{n_dynamic}{53942}{}{1}
\resultdef{tangent2/bird_D_T3_reason}{n_static}{117686}{}{1}
\resultdef{tangent2/bird_D_T3_reason}{psnr}{28.75}{}{1}
\resultdef{tangent2/bird_D_T3_reason}{ssim}{0.873}{}{1}
\resultdef{tangent2/bird_D_T3_reason}{train_minutes}{53}{}{1}
\resultdef{tangent2/bird_D_T3_reason_audit650}{iter_ms_p50}{131}{}{1}
\resultdef{tangent2/bird_D_T3_reason_audit650}{iter_ms_p95}{279}{}{1}
\resultdef{tangent2/bird_D_T3_reason_audit650}{lpips}{0.188}{}{1}
\resultdef{tangent2/bird_D_T3_reason_audit650}{mask_lpips}{0.391}{}{1}
\resultdef{tangent2/bird_D_T3_reason_audit650}{mask_psnr}{20.00}{}{1}
\resultdef{tangent2/bird_D_T3_reason_audit650}{mask_ssim}{0.710}{}{1}
\resultdef{tangent2/bird_D_T3_reason_audit650}{mid_lpips}{0.194}{}{1}
\resultdef{tangent2/bird_D_T3_reason_audit650}{mid_mask_lpips}{0.389}{}{1}
\resultdef{tangent2/bird_D_T3_reason_audit650}{mid_mask_psnr}{19.70}{}{1}
\resultdef{tangent2/bird_D_T3_reason_audit650}{mid_mask_ssim}{0.714}{}{1}
\resultdef{tangent2/bird_D_T3_reason_audit650}{mid_psnr}{25.51}{}{1}
\resultdef{tangent2/bird_D_T3_reason_audit650}{mid_ssim}{0.858}{}{1}
\resultdef{tangent2/bird_D_T3_reason_audit650}{n_dynamic}{1201}{}{1}
\resultdef{tangent2/bird_D_T3_reason_audit650}{n_static}{9894}{}{1}
\resultdef{tangent2/bird_D_T3_reason_audit650}{psnr}{25.97}{}{1}
\resultdef{tangent2/bird_D_T3_reason_audit650}{ssim}{0.860}{}{1}
\resultdef{tangent2/bird_D_T3_reason_audit650}{train_minutes}{1}{}{1}
\resultdef{tangent2/bird_D_U2_control_audit300}{iter_ms_p50}{8}{}{1}
\resultdef{tangent2/bird_D_U2_control_audit300}{iter_ms_p95}{68}{}{1}
\resultdef{tangent2/bird_D_U2_control_audit300}{lpips}{0.236}{}{1}
\resultdef{tangent2/bird_D_U2_control_audit300}{mask_lpips}{0.425}{}{1}
\resultdef{tangent2/bird_D_U2_control_audit300}{mask_psnr}{19.26}{}{1}
\resultdef{tangent2/bird_D_U2_control_audit300}{mask_ssim}{0.701}{}{1}
\resultdef{tangent2/bird_D_U2_control_audit300}{mid_lpips}{0.240}{}{1}
\resultdef{tangent2/bird_D_U2_control_audit300}{mid_mask_lpips}{0.418}{}{1}
\resultdef{tangent2/bird_D_U2_control_audit300}{mid_mask_psnr}{19.14}{}{1}
\resultdef{tangent2/bird_D_U2_control_audit300}{mid_mask_ssim}{0.707}{}{1}
\resultdef{tangent2/bird_D_U2_control_audit300}{mid_psnr}{24.02}{}{1}
\resultdef{tangent2/bird_D_U2_control_audit300}{mid_ssim}{0.842}{}{1}
\resultdef{tangent2/bird_D_U2_control_audit300}{n_dynamic}{1011}{}{1}
\resultdef{tangent2/bird_D_U2_control_audit300}{n_static}{9060}{}{1}
\resultdef{tangent2/bird_D_U2_control_audit300}{psnr}{24.38}{}{1}
\resultdef{tangent2/bird_D_U2_control_audit300}{ssim}{0.844}{}{1}
\resultdef{tangent2/bird_D_U2_control_audit300}{train_minutes}{0}{}{1}
\resultdef{tangent2/bird_D_bases-U2-ctrl}{iter_ms_p50}{88}{}{1}
\resultdef{tangent2/bird_D_bases-U2-ctrl}{iter_ms_p95}{143}{}{1}
\resultdef{tangent2/bird_D_bases-U2-ctrl}{lpips}{0.097}{}{1}
\resultdef{tangent2/bird_D_bases-U2-ctrl}{mask_lpips}{0.200}{}{1}
\resultdef{tangent2/bird_D_bases-U2-ctrl}{mask_psnr}{23.20}{}{1}
\resultdef{tangent2/bird_D_bases-U2-ctrl}{mask_ssim}{0.704}{}{1}
\resultdef{tangent2/bird_D_bases-U2-ctrl}{mid_lpips}{0.112}{}{1}
\resultdef{tangent2/bird_D_bases-U2-ctrl}{mid_mask_lpips}{0.230}{}{1}
\resultdef{tangent2/bird_D_bases-U2-ctrl}{mid_mask_psnr}{22.60}{}{1}
\resultdef{tangent2/bird_D_bases-U2-ctrl}{mid_mask_ssim}{0.714}{}{1}
\resultdef{tangent2/bird_D_bases-U2-ctrl}{mid_psnr}{28.14}{}{1}
\resultdef{tangent2/bird_D_bases-U2-ctrl}{mid_ssim}{0.871}{}{1}
\resultdef{tangent2/bird_D_bases-U2-ctrl}{n_dynamic}{61724}{}{1}
\resultdef{tangent2/bird_D_bases-U2-ctrl}{n_static}{116382}{}{1}
\resultdef{tangent2/bird_D_bases-U2-ctrl}{psnr}{29.18}{}{1}
\resultdef{tangent2/bird_D_bases-U2-ctrl}{ssim}{0.876}{}{1}
\resultdef{tangent2/bird_D_bases-U2-ctrl}{train_minutes}{41}{}{1}
\resultdef{tangent2/bird_D_noVFI_T3v2_soft_rgbagree}{iter_ms_p50}{140}{}{1}
\resultdef{tangent2/bird_D_noVFI_T3v2_soft_rgbagree}{iter_ms_p95}{228}{}{1}
\resultdef{tangent2/bird_D_noVFI_T3v2_soft_rgbagree}{lpips}{0.100}{}{1}
\resultdef{tangent2/bird_D_noVFI_T3v2_soft_rgbagree}{mask_lpips}{0.207}{}{1}
\resultdef{tangent2/bird_D_noVFI_T3v2_soft_rgbagree}{mask_psnr}{22.79}{}{1}
\resultdef{tangent2/bird_D_noVFI_T3v2_soft_rgbagree}{mask_ssim}{0.694}{}{1}
\resultdef{tangent2/bird_D_noVFI_T3v2_soft_rgbagree}{mid_lpips}{0.117}{}{1}
\resultdef{tangent2/bird_D_noVFI_T3v2_soft_rgbagree}{mid_mask_lpips}{0.239}{}{1}
\resultdef{tangent2/bird_D_noVFI_T3v2_soft_rgbagree}{mid_mask_psnr}{22.21}{}{1}
\resultdef{tangent2/bird_D_noVFI_T3v2_soft_rgbagree}{mid_mask_ssim}{0.700}{}{1}
\resultdef{tangent2/bird_D_noVFI_T3v2_soft_rgbagree}{mid_psnr}{27.91}{}{1}
\resultdef{tangent2/bird_D_noVFI_T3v2_soft_rgbagree}{mid_ssim}{0.868}{}{1}
\resultdef{tangent2/bird_D_noVFI_T3v2_soft_rgbagree}{n_dynamic}{60659}{}{1}
\resultdef{tangent2/bird_D_noVFI_T3v2_soft_rgbagree}{n_static}{96580}{}{1}
\resultdef{tangent2/bird_D_noVFI_T3v2_soft_rgbagree}{psnr}{28.93}{}{1}
\resultdef{tangent2/bird_D_noVFI_T3v2_soft_rgbagree}{ssim}{0.873}{}{1}
\resultdef{tangent2/bird_D_noVFI_T3v2_soft_rgbagree}{train_minutes}{66}{}{1}
\resultdef{tangent2/bird_D_noVFI_tangent_ctrl}{iter_ms_p50}{138}{}{1}
\resultdef{tangent2/bird_D_noVFI_tangent_ctrl}{iter_ms_p95}{222}{}{1}
\resultdef{tangent2/bird_D_noVFI_tangent_ctrl}{lpips}{0.096}{}{1}
\resultdef{tangent2/bird_D_noVFI_tangent_ctrl}{mask_lpips}{0.199}{}{1}
\resultdef{tangent2/bird_D_noVFI_tangent_ctrl}{mask_psnr}{23.17}{}{1}
\resultdef{tangent2/bird_D_noVFI_tangent_ctrl}{mask_ssim}{0.705}{}{1}
\resultdef{tangent2/bird_D_noVFI_tangent_ctrl}{mid_lpips}{0.112}{}{1}
\resultdef{tangent2/bird_D_noVFI_tangent_ctrl}{mid_mask_lpips}{0.227}{}{1}
\resultdef{tangent2/bird_D_noVFI_tangent_ctrl}{mid_mask_psnr}{22.69}{}{1}
\resultdef{tangent2/bird_D_noVFI_tangent_ctrl}{mid_mask_ssim}{0.714}{}{1}
\resultdef{tangent2/bird_D_noVFI_tangent_ctrl}{mid_psnr}{28.00}{}{1}
\resultdef{tangent2/bird_D_noVFI_tangent_ctrl}{mid_ssim}{0.870}{}{1}
\resultdef{tangent2/bird_D_noVFI_tangent_ctrl}{n_dynamic}{59911}{}{1}
\resultdef{tangent2/bird_D_noVFI_tangent_ctrl}{n_static}{105303}{}{1}
\resultdef{tangent2/bird_D_noVFI_tangent_ctrl}{psnr}{29.07}{}{1}
\resultdef{tangent2/bird_D_noVFI_tangent_ctrl}{ssim}{0.876}{}{1}
\resultdef{tangent2/bird_D_noVFI_tangent_ctrl}{train_minutes}{65}{}{1}
\resultdef{tangent2/bird_D_vfinone_T3_hard_reason}{iter_ms_p50}{254}{}{1}
\resultdef{tangent2/bird_D_vfinone_T3_hard_reason}{iter_ms_p95}{546}{}{1}
\resultdef{tangent2/bird_D_vfinone_T3_hard_reason}{lpips}{0.083}{}{1}
\resultdef{tangent2/bird_D_vfinone_T3_hard_reason}{mask_lpips}{0.184}{}{1}
\resultdef{tangent2/bird_D_vfinone_T3_hard_reason}{mask_psnr}{23.41}{}{1}
\resultdef{tangent2/bird_D_vfinone_T3_hard_reason}{mask_ssim}{0.710}{}{1}
\resultdef{tangent2/bird_D_vfinone_T3_hard_reason}{mid_lpips}{0.091}{}{1}
\resultdef{tangent2/bird_D_vfinone_T3_hard_reason}{mid_mask_lpips}{0.206}{}{1}
\resultdef{tangent2/bird_D_vfinone_T3_hard_reason}{mid_mask_psnr}{23.07}{}{1}
\resultdef{tangent2/bird_D_vfinone_T3_hard_reason}{mid_mask_ssim}{0.719}{}{1}
\resultdef{tangent2/bird_D_vfinone_T3_hard_reason}{mid_psnr}{29.52}{}{1}
\resultdef{tangent2/bird_D_vfinone_T3_hard_reason}{mid_ssim}{0.880}{}{1}
\resultdef{tangent2/bird_D_vfinone_T3_hard_reason}{n_dynamic}{51128}{}{1}
\resultdef{tangent2/bird_D_vfinone_T3_hard_reason}{n_static}{101498}{}{1}
\resultdef{tangent2/bird_D_vfinone_T3_hard_reason}{psnr}{30.04}{}{1}
\resultdef{tangent2/bird_D_vfinone_T3_hard_reason}{ssim}{0.883}{}{1}
\resultdef{tangent2/bird_D_vfinone_T3_hard_reason}{train_minutes}{129}{}{1}
\resultdef{tangent2/bird_D_vfinone_T3v2_soft_rgbagree}{iter_ms_p50}{148}{}{1}
\resultdef{tangent2/bird_D_vfinone_T3v2_soft_rgbagree}{iter_ms_p95}{278}{}{1}
\resultdef{tangent2/bird_D_vfinone_T3v2_soft_rgbagree}{lpips}{0.081}{}{1}
\resultdef{tangent2/bird_D_vfinone_T3v2_soft_rgbagree}{mask_lpips}{0.179}{}{1}
\resultdef{tangent2/bird_D_vfinone_T3v2_soft_rgbagree}{mask_psnr}{23.66}{}{1}
\resultdef{tangent2/bird_D_vfinone_T3v2_soft_rgbagree}{mask_ssim}{0.712}{}{1}
\resultdef{tangent2/bird_D_vfinone_T3v2_soft_rgbagree}{mid_lpips}{0.089}{}{1}
\resultdef{tangent2/bird_D_vfinone_T3v2_soft_rgbagree}{mid_mask_lpips}{0.202}{}{1}
\resultdef{tangent2/bird_D_vfinone_T3v2_soft_rgbagree}{mid_mask_psnr}{23.18}{}{1}
\resultdef{tangent2/bird_D_vfinone_T3v2_soft_rgbagree}{mid_mask_ssim}{0.719}{}{1}
\resultdef{tangent2/bird_D_vfinone_T3v2_soft_rgbagree}{mid_psnr}{29.59}{}{1}
\resultdef{tangent2/bird_D_vfinone_T3v2_soft_rgbagree}{mid_ssim}{0.880}{}{1}
\resultdef{tangent2/bird_D_vfinone_T3v2_soft_rgbagree}{n_dynamic}{67989}{}{1}
\resultdef{tangent2/bird_D_vfinone_T3v2_soft_rgbagree}{n_static}{83667}{}{1}
\resultdef{tangent2/bird_D_vfinone_T3v2_soft_rgbagree}{psnr}{30.30}{}{1}
\resultdef{tangent2/bird_D_vfinone_T3v2_soft_rgbagree}{ssim}{0.883}{}{1}
\resultdef{tangent2/bird_D_vfinone_T3v2_soft_rgbagree}{train_minutes}{77}{}{1}
\resultdef{tangent2/bird_D_vfinone_magnitude_only}{iter_ms_p50}{252}{}{1}
\resultdef{tangent2/bird_D_vfinone_magnitude_only}{iter_ms_p95}{551}{}{1}
\resultdef{tangent2/bird_D_vfinone_magnitude_only}{lpips}{0.082}{}{1}
\resultdef{tangent2/bird_D_vfinone_magnitude_only}{mask_lpips}{0.184}{}{1}
\resultdef{tangent2/bird_D_vfinone_magnitude_only}{mask_psnr}{23.48}{}{1}
\resultdef{tangent2/bird_D_vfinone_magnitude_only}{mask_ssim}{0.714}{}{1}
\resultdef{tangent2/bird_D_vfinone_magnitude_only}{mid_lpips}{0.090}{}{1}
\resultdef{tangent2/bird_D_vfinone_magnitude_only}{mid_mask_lpips}{0.206}{}{1}
\resultdef{tangent2/bird_D_vfinone_magnitude_only}{mid_mask_psnr}{23.11}{}{1}
\resultdef{tangent2/bird_D_vfinone_magnitude_only}{mid_mask_ssim}{0.723}{}{1}
\resultdef{tangent2/bird_D_vfinone_magnitude_only}{mid_psnr}{29.55}{}{1}
\resultdef{tangent2/bird_D_vfinone_magnitude_only}{mid_ssim}{0.881}{}{1}
\resultdef{tangent2/bird_D_vfinone_magnitude_only}{n_dynamic}{55252}{}{1}
\resultdef{tangent2/bird_D_vfinone_magnitude_only}{n_static}{92516}{}{1}
\resultdef{tangent2/bird_D_vfinone_magnitude_only}{psnr}{30.16}{}{1}
\resultdef{tangent2/bird_D_vfinone_magnitude_only}{ssim}{0.884}{}{1}
\resultdef{tangent2/bird_D_vfinone_magnitude_only}{train_minutes}{130}{}{1}
\resultdef{tangent2/bird_D_vfinone_magnitude_smoke}{iter_ms_p50}{54}{}{1}
\resultdef{tangent2/bird_D_vfinone_magnitude_smoke}{iter_ms_p95}{84}{}{1}
\resultdef{tangent2/bird_D_vfinone_magnitude_smoke}{lpips}{0.218}{}{1}
\resultdef{tangent2/bird_D_vfinone_magnitude_smoke}{mask_lpips}{0.403}{}{1}
\resultdef{tangent2/bird_D_vfinone_magnitude_smoke}{mask_psnr}{20.41}{}{1}
\resultdef{tangent2/bird_D_vfinone_magnitude_smoke}{mask_ssim}{0.710}{}{1}
\resultdef{tangent2/bird_D_vfinone_magnitude_smoke}{mid_lpips}{0.224}{}{1}
\resultdef{tangent2/bird_D_vfinone_magnitude_smoke}{mid_mask_lpips}{0.395}{}{1}
\resultdef{tangent2/bird_D_vfinone_magnitude_smoke}{mid_mask_psnr}{20.11}{}{1}
\resultdef{tangent2/bird_D_vfinone_magnitude_smoke}{mid_mask_ssim}{0.716}{}{1}
\resultdef{tangent2/bird_D_vfinone_magnitude_smoke}{mid_psnr}{25.89}{}{1}
\resultdef{tangent2/bird_D_vfinone_magnitude_smoke}{mid_ssim}{0.848}{}{1}
\resultdef{tangent2/bird_D_vfinone_magnitude_smoke}{n_dynamic}{2284}{}{1}
\resultdef{tangent2/bird_D_vfinone_magnitude_smoke}{n_static}{5687}{}{1}
\resultdef{tangent2/bird_D_vfinone_magnitude_smoke}{psnr}{26.26}{}{1}
\resultdef{tangent2/bird_D_vfinone_magnitude_smoke}{ssim}{0.849}{}{1}
\resultdef{tangent2/bird_D_vfinone_magnitude_smoke}{train_minutes}{0}{}{1}
\resultdef{tangent2/bird_D_vfinone_t3v2_smoke}{iter_ms_p50}{52}{}{1}
\resultdef{tangent2/bird_D_vfinone_t3v2_smoke}{iter_ms_p95}{84}{}{1}
\resultdef{tangent2/bird_D_vfinone_t3v2_smoke}{lpips}{0.226}{}{1}
\resultdef{tangent2/bird_D_vfinone_t3v2_smoke}{mask_lpips}{0.413}{}{1}
\resultdef{tangent2/bird_D_vfinone_t3v2_smoke}{mask_psnr}{20.30}{}{1}
\resultdef{tangent2/bird_D_vfinone_t3v2_smoke}{mask_ssim}{0.708}{}{1}
\resultdef{tangent2/bird_D_vfinone_t3v2_smoke}{mid_lpips}{0.232}{}{1}
\resultdef{tangent2/bird_D_vfinone_t3v2_smoke}{mid_mask_lpips}{0.404}{}{1}
\resultdef{tangent2/bird_D_vfinone_t3v2_smoke}{mid_mask_psnr}{20.06}{}{1}
\resultdef{tangent2/bird_D_vfinone_t3v2_smoke}{mid_mask_ssim}{0.714}{}{1}
\resultdef{tangent2/bird_D_vfinone_t3v2_smoke}{mid_psnr}{25.76}{}{1}
\resultdef{tangent2/bird_D_vfinone_t3v2_smoke}{mid_ssim}{0.846}{}{1}
\resultdef{tangent2/bird_D_vfinone_t3v2_smoke}{n_dynamic}{2166}{}{1}
\resultdef{tangent2/bird_D_vfinone_t3v2_smoke}{n_static}{5457}{}{1}
\resultdef{tangent2/bird_D_vfinone_t3v2_smoke}{psnr}{26.12}{}{1}
\resultdef{tangent2/bird_D_vfinone_t3v2_smoke}{ssim}{0.847}{}{1}
\resultdef{tangent2/bird_D_vfinone_t3v2_smoke}{train_minutes}{0}{}{1}
\resultdef{tangent2/bird_D_vfinone_tangent_ctrl}{iter_ms_p50}{136}{}{1}
\resultdef{tangent2/bird_D_vfinone_tangent_ctrl}{iter_ms_p95}{270}{}{1}
\resultdef{tangent2/bird_D_vfinone_tangent_ctrl}{lpips}{0.082}{}{1}
\resultdef{tangent2/bird_D_vfinone_tangent_ctrl}{mask_lpips}{0.183}{}{1}
\resultdef{tangent2/bird_D_vfinone_tangent_ctrl}{mask_psnr}{23.75}{}{1}
\resultdef{tangent2/bird_D_vfinone_tangent_ctrl}{mask_ssim}{0.721}{}{1}
\resultdef{tangent2/bird_D_vfinone_tangent_ctrl}{mid_lpips}{0.088}{}{1}
\resultdef{tangent2/bird_D_vfinone_tangent_ctrl}{mid_mask_lpips}{0.204}{}{1}
\resultdef{tangent2/bird_D_vfinone_tangent_ctrl}{mid_mask_psnr}{23.50}{}{1}
\resultdef{tangent2/bird_D_vfinone_tangent_ctrl}{mid_mask_ssim}{0.732}{}{1}
\resultdef{tangent2/bird_D_vfinone_tangent_ctrl}{mid_psnr}{29.80}{}{1}
\resultdef{tangent2/bird_D_vfinone_tangent_ctrl}{mid_ssim}{0.883}{}{1}
\resultdef{tangent2/bird_D_vfinone_tangent_ctrl}{n_dynamic}{52078}{}{1}
\resultdef{tangent2/bird_D_vfinone_tangent_ctrl}{n_static}{109933}{}{1}
\resultdef{tangent2/bird_D_vfinone_tangent_ctrl}{psnr}{30.26}{}{1}
\resultdef{tangent2/bird_D_vfinone_tangent_ctrl}{ssim}{0.885}{}{1}
\resultdef{tangent2/bird_D_vfinone_tangent_ctrl}{train_minutes}{70}{}{1}
\resultdef{tangent2/bird_D_vfinone_tangent_smoke}{iter_ms_p50}{53}{}{1}
\resultdef{tangent2/bird_D_vfinone_tangent_smoke}{iter_ms_p95}{78}{}{1}
\resultdef{tangent2/bird_D_vfinone_tangent_smoke}{lpips}{0.218}{}{1}
\resultdef{tangent2/bird_D_vfinone_tangent_smoke}{mask_lpips}{0.405}{}{1}
\resultdef{tangent2/bird_D_vfinone_tangent_smoke}{mask_psnr}{20.68}{}{1}
\resultdef{tangent2/bird_D_vfinone_tangent_smoke}{mask_ssim}{0.713}{}{1}
\resultdef{tangent2/bird_D_vfinone_tangent_smoke}{mid_lpips}{0.223}{}{1}
\resultdef{tangent2/bird_D_vfinone_tangent_smoke}{mid_mask_lpips}{0.397}{}{1}
\resultdef{tangent2/bird_D_vfinone_tangent_smoke}{mid_mask_psnr}{20.38}{}{1}
\resultdef{tangent2/bird_D_vfinone_tangent_smoke}{mid_mask_ssim}{0.718}{}{1}
\resultdef{tangent2/bird_D_vfinone_tangent_smoke}{mid_psnr}{26.18}{}{1}
\resultdef{tangent2/bird_D_vfinone_tangent_smoke}{mid_ssim}{0.848}{}{1}
\resultdef{tangent2/bird_D_vfinone_tangent_smoke}{n_dynamic}{2099}{}{1}
\resultdef{tangent2/bird_D_vfinone_tangent_smoke}{n_static}{5487}{}{1}
\resultdef{tangent2/bird_D_vfinone_tangent_smoke}{psnr}{26.51}{}{1}
\resultdef{tangent2/bird_D_vfinone_tangent_smoke}{ssim}{0.849}{}{1}
\resultdef{tangent2/bird_D_vfinone_tangent_smoke}{train_minutes}{0}{}{1}
\resultdef{tangent2/excavator_D_bases-U2-ctrl}{iter_ms_p50}{92}{}{1}
\resultdef{tangent2/excavator_D_bases-U2-ctrl}{iter_ms_p95}{141}{}{1}
\resultdef{tangent2/excavator_D_bases-U2-ctrl}{lpips}{0.125}{}{1}
\resultdef{tangent2/excavator_D_bases-U2-ctrl}{mask_lpips}{0.181}{}{1}
\resultdef{tangent2/excavator_D_bases-U2-ctrl}{mask_psnr}{23.56}{}{1}
\resultdef{tangent2/excavator_D_bases-U2-ctrl}{mask_ssim}{0.742}{}{1}
\resultdef{tangent2/excavator_D_bases-U2-ctrl}{mid_lpips}{0.147}{}{1}
\resultdef{tangent2/excavator_D_bases-U2-ctrl}{mid_mask_lpips}{0.211}{}{1}
\resultdef{tangent2/excavator_D_bases-U2-ctrl}{mid_mask_psnr}{22.52}{}{1}
\resultdef{tangent2/excavator_D_bases-U2-ctrl}{mid_mask_ssim}{0.722}{}{1}
\resultdef{tangent2/excavator_D_bases-U2-ctrl}{mid_psnr}{27.26}{}{1}
\resultdef{tangent2/excavator_D_bases-U2-ctrl}{mid_ssim}{0.880}{}{1}
\resultdef{tangent2/excavator_D_bases-U2-ctrl}{n_dynamic}{29316}{}{1}
\resultdef{tangent2/excavator_D_bases-U2-ctrl}{n_static}{73262}{}{1}
\resultdef{tangent2/excavator_D_bases-U2-ctrl}{psnr}{28.39}{}{1}
\resultdef{tangent2/excavator_D_bases-U2-ctrl}{ssim}{0.891}{}{1}
\resultdef{tangent2/excavator_D_bases-U2-ctrl}{train_minutes}{42}{}{1}
\resultdef{tangent2/excavator_D_noVFI_T3v2_soft_rgbagree}{iter_ms_p50}{138}{}{1}
\resultdef{tangent2/excavator_D_noVFI_T3v2_soft_rgbagree}{iter_ms_p95}{223}{}{1}
\resultdef{tangent2/excavator_D_noVFI_T3v2_soft_rgbagree}{lpips}{0.130}{}{1}
\resultdef{tangent2/excavator_D_noVFI_T3v2_soft_rgbagree}{mask_lpips}{0.183}{}{1}
\resultdef{tangent2/excavator_D_noVFI_T3v2_soft_rgbagree}{mask_psnr}{23.63}{}{1}
\resultdef{tangent2/excavator_D_noVFI_T3v2_soft_rgbagree}{mask_ssim}{0.745}{}{1}
\resultdef{tangent2/excavator_D_noVFI_T3v2_soft_rgbagree}{mid_lpips}{0.155}{}{1}
\resultdef{tangent2/excavator_D_noVFI_T3v2_soft_rgbagree}{mid_mask_lpips}{0.211}{}{1}
\resultdef{tangent2/excavator_D_noVFI_T3v2_soft_rgbagree}{mid_mask_psnr}{22.64}{}{1}
\resultdef{tangent2/excavator_D_noVFI_T3v2_soft_rgbagree}{mid_mask_ssim}{0.725}{}{1}
\resultdef{tangent2/excavator_D_noVFI_T3v2_soft_rgbagree}{mid_psnr}{27.30}{}{1}
\resultdef{tangent2/excavator_D_noVFI_T3v2_soft_rgbagree}{mid_ssim}{0.880}{}{1}
\resultdef{tangent2/excavator_D_noVFI_T3v2_soft_rgbagree}{n_dynamic}{28956}{}{1}
\resultdef{tangent2/excavator_D_noVFI_T3v2_soft_rgbagree}{n_static}{79449}{}{1}
\resultdef{tangent2/excavator_D_noVFI_T3v2_soft_rgbagree}{psnr}{28.37}{}{1}
\resultdef{tangent2/excavator_D_noVFI_T3v2_soft_rgbagree}{ssim}{0.891}{}{1}
\resultdef{tangent2/excavator_D_noVFI_T3v2_soft_rgbagree}{train_minutes}{66}{}{1}
\resultdef{tangent2/excavator_D_noVFI_tangent_ctrl}{iter_ms_p50}{138}{}{1}
\resultdef{tangent2/excavator_D_noVFI_tangent_ctrl}{iter_ms_p95}{218}{}{1}
\resultdef{tangent2/excavator_D_noVFI_tangent_ctrl}{lpips}{0.120}{}{1}
\resultdef{tangent2/excavator_D_noVFI_tangent_ctrl}{mask_lpips}{0.174}{}{1}
\resultdef{tangent2/excavator_D_noVFI_tangent_ctrl}{mask_psnr}{23.94}{}{1}
\resultdef{tangent2/excavator_D_noVFI_tangent_ctrl}{mask_ssim}{0.745}{}{1}
\resultdef{tangent2/excavator_D_noVFI_tangent_ctrl}{mid_lpips}{0.147}{}{1}
\resultdef{tangent2/excavator_D_noVFI_tangent_ctrl}{mid_mask_lpips}{0.209}{}{1}
\resultdef{tangent2/excavator_D_noVFI_tangent_ctrl}{mid_mask_psnr}{22.67}{}{1}
\resultdef{tangent2/excavator_D_noVFI_tangent_ctrl}{mid_mask_ssim}{0.721}{}{1}
\resultdef{tangent2/excavator_D_noVFI_tangent_ctrl}{mid_psnr}{27.38}{}{1}
\resultdef{tangent2/excavator_D_noVFI_tangent_ctrl}{mid_ssim}{0.881}{}{1}
\resultdef{tangent2/excavator_D_noVFI_tangent_ctrl}{n_dynamic}{33744}{}{1}
\resultdef{tangent2/excavator_D_noVFI_tangent_ctrl}{n_static}{60826}{}{1}
\resultdef{tangent2/excavator_D_noVFI_tangent_ctrl}{psnr}{28.74}{}{1}
\resultdef{tangent2/excavator_D_noVFI_tangent_ctrl}{ssim}{0.893}{}{1}
\resultdef{tangent2/excavator_D_noVFI_tangent_ctrl}{train_minutes}{65}{}{1}
\resultdef{tangent2/excavator_D_vfinone_T3_hard_reason}{iter_ms_p50}{151}{}{1}
\resultdef{tangent2/excavator_D_vfinone_T3_hard_reason}{iter_ms_p95}{255}{}{1}
\resultdef{tangent2/excavator_D_vfinone_T3_hard_reason}{lpips}{0.105}{}{1}
\resultdef{tangent2/excavator_D_vfinone_T3_hard_reason}{mask_lpips}{0.157}{}{1}
\resultdef{tangent2/excavator_D_vfinone_T3_hard_reason}{mask_psnr}{24.65}{}{1}
\resultdef{tangent2/excavator_D_vfinone_T3_hard_reason}{mask_ssim}{0.764}{}{1}
\resultdef{tangent2/excavator_D_vfinone_T3_hard_reason}{mid_lpips}{0.120}{}{1}
\resultdef{tangent2/excavator_D_vfinone_T3_hard_reason}{mid_mask_lpips}{0.181}{}{1}
\resultdef{tangent2/excavator_D_vfinone_T3_hard_reason}{mid_mask_psnr}{23.62}{}{1}
\resultdef{tangent2/excavator_D_vfinone_T3_hard_reason}{mid_mask_ssim}{0.743}{}{1}
\resultdef{tangent2/excavator_D_vfinone_T3_hard_reason}{mid_psnr}{28.75}{}{1}
\resultdef{tangent2/excavator_D_vfinone_T3_hard_reason}{mid_ssim}{0.893}{}{1}
\resultdef{tangent2/excavator_D_vfinone_T3_hard_reason}{n_dynamic}{28852}{}{1}
\resultdef{tangent2/excavator_D_vfinone_T3_hard_reason}{n_static}{69094}{}{1}
\resultdef{tangent2/excavator_D_vfinone_T3_hard_reason}{psnr}{29.69}{}{1}
\resultdef{tangent2/excavator_D_vfinone_T3_hard_reason}{ssim}{0.901}{}{1}
\resultdef{tangent2/excavator_D_vfinone_T3_hard_reason}{train_minutes}{73}{}{1}
\resultdef{tangent2/excavator_D_vfinone_T3v2_soft_rgbagree}{iter_ms_p50}{161}{}{1}
\resultdef{tangent2/excavator_D_vfinone_T3v2_soft_rgbagree}{iter_ms_p95}{284}{}{1}
\resultdef{tangent2/excavator_D_vfinone_T3v2_soft_rgbagree}{lpips}{0.105}{}{1}
\resultdef{tangent2/excavator_D_vfinone_T3v2_soft_rgbagree}{mask_lpips}{0.159}{}{1}
\resultdef{tangent2/excavator_D_vfinone_T3v2_soft_rgbagree}{mask_psnr}{24.63}{}{1}
\resultdef{tangent2/excavator_D_vfinone_T3v2_soft_rgbagree}{mask_ssim}{0.762}{}{1}
\resultdef{tangent2/excavator_D_vfinone_T3v2_soft_rgbagree}{mid_lpips}{0.121}{}{1}
\resultdef{tangent2/excavator_D_vfinone_T3v2_soft_rgbagree}{mid_mask_lpips}{0.181}{}{1}
\resultdef{tangent2/excavator_D_vfinone_T3v2_soft_rgbagree}{mid_mask_psnr}{23.47}{}{1}
\resultdef{tangent2/excavator_D_vfinone_T3v2_soft_rgbagree}{mid_mask_ssim}{0.741}{}{1}
\resultdef{tangent2/excavator_D_vfinone_T3v2_soft_rgbagree}{mid_psnr}{28.67}{}{1}
\resultdef{tangent2/excavator_D_vfinone_T3v2_soft_rgbagree}{mid_ssim}{0.893}{}{1}
\resultdef{tangent2/excavator_D_vfinone_T3v2_soft_rgbagree}{n_dynamic}{29143}{}{1}
\resultdef{tangent2/excavator_D_vfinone_T3v2_soft_rgbagree}{n_static}{72841}{}{1}
\resultdef{tangent2/excavator_D_vfinone_T3v2_soft_rgbagree}{psnr}{29.71}{}{1}
\resultdef{tangent2/excavator_D_vfinone_T3v2_soft_rgbagree}{ssim}{0.901}{}{1}
\resultdef{tangent2/excavator_D_vfinone_T3v2_soft_rgbagree}{train_minutes}{79}{}{1}
\resultdef{tangent2/excavator_D_vfinone_magnitude_only}{iter_ms_p50}{152}{}{1}
\resultdef{tangent2/excavator_D_vfinone_magnitude_only}{iter_ms_p95}{271}{}{1}
\resultdef{tangent2/excavator_D_vfinone_magnitude_only}{lpips}{0.104}{}{1}
\resultdef{tangent2/excavator_D_vfinone_magnitude_only}{mask_lpips}{0.157}{}{1}
\resultdef{tangent2/excavator_D_vfinone_magnitude_only}{mask_psnr}{24.82}{}{1}
\resultdef{tangent2/excavator_D_vfinone_magnitude_only}{mask_ssim}{0.764}{}{1}
\resultdef{tangent2/excavator_D_vfinone_magnitude_only}{mid_lpips}{0.121}{}{1}
\resultdef{tangent2/excavator_D_vfinone_magnitude_only}{mid_mask_lpips}{0.185}{}{1}
\resultdef{tangent2/excavator_D_vfinone_magnitude_only}{mid_mask_psnr}{23.63}{}{1}
\resultdef{tangent2/excavator_D_vfinone_magnitude_only}{mid_mask_ssim}{0.742}{}{1}
\resultdef{tangent2/excavator_D_vfinone_magnitude_only}{mid_psnr}{28.75}{}{1}
\resultdef{tangent2/excavator_D_vfinone_magnitude_only}{mid_ssim}{0.893}{}{1}
\resultdef{tangent2/excavator_D_vfinone_magnitude_only}{n_dynamic}{28708}{}{1}
\resultdef{tangent2/excavator_D_vfinone_magnitude_only}{n_static}{70189}{}{1}
\resultdef{tangent2/excavator_D_vfinone_magnitude_only}{psnr}{29.86}{}{1}
\resultdef{tangent2/excavator_D_vfinone_magnitude_only}{ssim}{0.902}{}{1}
\resultdef{tangent2/excavator_D_vfinone_magnitude_only}{train_minutes}{76}{}{1}
\resultdef{tangent2/excavator_D_vfinone_tangent_ctrl}{iter_ms_p50}{166}{}{1}
\resultdef{tangent2/excavator_D_vfinone_tangent_ctrl}{iter_ms_p95}{288}{}{1}
\resultdef{tangent2/excavator_D_vfinone_tangent_ctrl}{lpips}{0.105}{}{1}
\resultdef{tangent2/excavator_D_vfinone_tangent_ctrl}{mask_lpips}{0.156}{}{1}
\resultdef{tangent2/excavator_D_vfinone_tangent_ctrl}{mask_psnr}{24.83}{}{1}
\resultdef{tangent2/excavator_D_vfinone_tangent_ctrl}{mask_ssim}{0.767}{}{1}
\resultdef{tangent2/excavator_D_vfinone_tangent_ctrl}{mid_lpips}{0.122}{}{1}
\resultdef{tangent2/excavator_D_vfinone_tangent_ctrl}{mid_mask_lpips}{0.182}{}{1}
\resultdef{tangent2/excavator_D_vfinone_tangent_ctrl}{mid_mask_psnr}{23.91}{}{1}
\resultdef{tangent2/excavator_D_vfinone_tangent_ctrl}{mid_mask_ssim}{0.749}{}{1}
\resultdef{tangent2/excavator_D_vfinone_tangent_ctrl}{mid_psnr}{28.90}{}{1}
\resultdef{tangent2/excavator_D_vfinone_tangent_ctrl}{mid_ssim}{0.894}{}{1}
\resultdef{tangent2/excavator_D_vfinone_tangent_ctrl}{n_dynamic}{35497}{}{1}
\resultdef{tangent2/excavator_D_vfinone_tangent_ctrl}{n_static}{58600}{}{1}
\resultdef{tangent2/excavator_D_vfinone_tangent_ctrl}{psnr}{29.79}{}{1}
\resultdef{tangent2/excavator_D_vfinone_tangent_ctrl}{ssim}{0.902}{}{1}
\resultdef{tangent2/excavator_D_vfinone_tangent_ctrl}{train_minutes}{81}{}{1}
\resultdef{tl2/bird_C_bases-T2-rt}{iter_ms_p50}{121}{}{1}
\resultdef{tl2/bird_C_bases-T2-rt}{iter_ms_p95}{174}{}{1}
\resultdef{tl2/bird_C_bases-T2-rt}{lpips}{0.068}{}{1}
\resultdef{tl2/bird_C_bases-T2-rt}{mask_lpips}{0.142}{}{1}
\resultdef{tl2/bird_C_bases-T2-rt}{mask_psnr}{25.65}{}{1}
\resultdef{tl2/bird_C_bases-T2-rt}{mask_ssim}{0.747}{}{1}
\resultdef{tl2/bird_C_bases-T2-rt}{mid_lpips}{0.075}{}{1}
\resultdef{tl2/bird_C_bases-T2-rt}{mid_mask_lpips}{0.162}{}{1}
\resultdef{tl2/bird_C_bases-T2-rt}{mid_mask_psnr}{24.45}{}{1}
\resultdef{tl2/bird_C_bases-T2-rt}{mid_mask_ssim}{0.728}{}{1}
\resultdef{tl2/bird_C_bases-T2-rt}{mid_psnr}{31.14}{}{1}
\resultdef{tl2/bird_C_bases-T2-rt}{mid_ssim}{0.892}{}{1}
\resultdef{tl2/bird_C_bases-T2-rt}{n_dynamic}{50657}{}{1}
\resultdef{tl2/bird_C_bases-T2-rt}{n_static}{91441}{}{1}
\resultdef{tl2/bird_C_bases-T2-rt}{psnr}{32.08}{}{1}
\resultdef{tl2/bird_C_bases-T2-rt}{ssim}{0.896}{}{1}
\resultdef{tl2/bird_C_bases-T2-rt}{tides_auc_g2s}{0.610}{}{1}
\resultdef{tl2/bird_C_bases-T2-rt}{tides_auc_s2g}{0.923}{}{1}
\resultdef{tl2/bird_C_bases-T2-rt}{tides_f1}{0.662}{}{1}
\resultdef{tl2/bird_C_bases-T2-rt}{tides_f1_off}{0.639}{}{1}
\resultdef{tl2/bird_C_bases-T2-rt}{tides_f1_on}{0.685}{}{1}
\resultdef{tl2/bird_C_bases-T2-rt}{tides_lnn}{0.312}{}{1}
\resultdef{tl2/bird_C_bases-T2-rt}{tides_ratio}{0.51}{}{1}
\resultdef{tl2/bird_C_bases-T2-rt}{train_minutes}{57}{}{1}
\resultdef{tl2/bird_C_bases-T2-rtGA}{iter_ms_p50}{175}{}{1}
\resultdef{tl2/bird_C_bases-T2-rtGA}{iter_ms_p95}{228}{}{1}
\resultdef{tl2/bird_C_bases-T2-rtGA}{lpips}{0.061}{}{1}
\resultdef{tl2/bird_C_bases-T2-rtGA}{mask_lpips}{0.127}{}{1}
\resultdef{tl2/bird_C_bases-T2-rtGA}{mask_psnr}{25.84}{}{1}
\resultdef{tl2/bird_C_bases-T2-rtGA}{mask_ssim}{0.749}{}{1}
\resultdef{tl2/bird_C_bases-T2-rtGA}{mid_lpips}{0.069}{}{1}
\resultdef{tl2/bird_C_bases-T2-rtGA}{mid_mask_lpips}{0.153}{}{1}
\resultdef{tl2/bird_C_bases-T2-rtGA}{mid_mask_psnr}{24.46}{}{1}
\resultdef{tl2/bird_C_bases-T2-rtGA}{mid_mask_ssim}{0.728}{}{1}
\resultdef{tl2/bird_C_bases-T2-rtGA}{mid_psnr}{31.28}{}{1}
\resultdef{tl2/bird_C_bases-T2-rtGA}{mid_ssim}{0.893}{}{1}
\resultdef{tl2/bird_C_bases-T2-rtGA}{n_dynamic}{30281}{}{1}
\resultdef{tl2/bird_C_bases-T2-rtGA}{n_static}{75610}{}{1}
\resultdef{tl2/bird_C_bases-T2-rtGA}{psnr}{32.38}{}{1}
\resultdef{tl2/bird_C_bases-T2-rtGA}{ssim}{0.898}{}{1}
\resultdef{tl2/bird_C_bases-T2-rtGA}{tides_auc_g2s}{0.619}{}{1}
\resultdef{tl2/bird_C_bases-T2-rtGA}{tides_auc_s2g}{0.927}{}{1}
\resultdef{tl2/bird_C_bases-T2-rtGA}{tides_f1}{0.669}{}{1}
\resultdef{tl2/bird_C_bases-T2-rtGA}{tides_f1_off}{0.648}{}{1}
\resultdef{tl2/bird_C_bases-T2-rtGA}{tides_f1_on}{0.690}{}{1}
\resultdef{tl2/bird_C_bases-T2-rtGA}{tides_lnn}{0.307}{}{1}
\resultdef{tl2/bird_C_bases-T2-rtGA}{tides_ratio}{0.53}{}{1}
\resultdef{tl2/bird_C_bases-T2-rtGA}{train_minutes}{80}{}{1}
\resultdef{tl2/bird_C_bases-T2-rtGR}{iter_ms_p50}{83}{}{1}
\resultdef{tl2/bird_C_bases-T2-rtGR}{iter_ms_p95}{121}{}{1}
\resultdef{tl2/bird_C_bases-T2-rtGR}{lpips}{0.064}{}{1}
\resultdef{tl2/bird_C_bases-T2-rtGR}{mask_lpips}{0.135}{}{1}
\resultdef{tl2/bird_C_bases-T2-rtGR}{mask_psnr}{25.72}{}{1}
\resultdef{tl2/bird_C_bases-T2-rtGR}{mask_ssim}{0.747}{}{1}
\resultdef{tl2/bird_C_bases-T2-rtGR}{mid_lpips}{0.070}{}{1}
\resultdef{tl2/bird_C_bases-T2-rtGR}{mid_mask_lpips}{0.154}{}{1}
\resultdef{tl2/bird_C_bases-T2-rtGR}{mid_mask_psnr}{24.57}{}{1}
\resultdef{tl2/bird_C_bases-T2-rtGR}{mid_mask_ssim}{0.729}{}{1}
\resultdef{tl2/bird_C_bases-T2-rtGR}{mid_psnr}{31.34}{}{1}
\resultdef{tl2/bird_C_bases-T2-rtGR}{mid_ssim}{0.894}{}{1}
\resultdef{tl2/bird_C_bases-T2-rtGR}{n_dynamic}{44896}{}{1}
\resultdef{tl2/bird_C_bases-T2-rtGR}{n_static}{54500}{}{1}
\resultdef{tl2/bird_C_bases-T2-rtGR}{psnr}{32.21}{}{1}
\resultdef{tl2/bird_C_bases-T2-rtGR}{ssim}{0.897}{}{1}
\resultdef{tl2/bird_C_bases-T2-rtGR}{tides_auc_g2s}{0.619}{}{1}
\resultdef{tl2/bird_C_bases-T2-rtGR}{tides_auc_s2g}{0.935}{}{1}
\resultdef{tl2/bird_C_bases-T2-rtGR}{tides_f1}{0.671}{}{1}
\resultdef{tl2/bird_C_bases-T2-rtGR}{tides_f1_off}{0.650}{}{1}
\resultdef{tl2/bird_C_bases-T2-rtGR}{tides_f1_on}{0.691}{}{1}
\resultdef{tl2/bird_C_bases-T2-rtGR}{tides_lnn}{0.303}{}{1}
\resultdef{tl2/bird_C_bases-T2-rtGR}{tides_ratio}{0.51}{}{1}
\resultdef{tl2/bird_C_bases-T2-rtGR}{train_minutes}{39}{}{1}
\resultdef{tl2/bird_C_bases-T2-rtGT}{iter_ms_p50}{163}{}{1}
\resultdef{tl2/bird_C_bases-T2-rtGT}{iter_ms_p95}{215}{}{1}
\resultdef{tl2/bird_C_bases-T2-rtGT}{lpips}{0.062}{}{1}
\resultdef{tl2/bird_C_bases-T2-rtGT}{mask_lpips}{0.134}{}{1}
\resultdef{tl2/bird_C_bases-T2-rtGT}{mask_psnr}{25.66}{}{1}
\resultdef{tl2/bird_C_bases-T2-rtGT}{mask_ssim}{0.745}{}{1}
\resultdef{tl2/bird_C_bases-T2-rtGT}{mid_lpips}{0.070}{}{1}
\resultdef{tl2/bird_C_bases-T2-rtGT}{mid_mask_lpips}{0.157}{}{1}
\resultdef{tl2/bird_C_bases-T2-rtGT}{mid_mask_psnr}{24.35}{}{1}
\resultdef{tl2/bird_C_bases-T2-rtGT}{mid_mask_ssim}{0.725}{}{1}
\resultdef{tl2/bird_C_bases-T2-rtGT}{mid_psnr}{31.23}{}{1}
\resultdef{tl2/bird_C_bases-T2-rtGT}{mid_ssim}{0.893}{}{1}
\resultdef{tl2/bird_C_bases-T2-rtGT}{n_dynamic}{35544}{}{1}
\resultdef{tl2/bird_C_bases-T2-rtGT}{n_static}{60267}{}{1}
\resultdef{tl2/bird_C_bases-T2-rtGT}{psnr}{32.30}{}{1}
\resultdef{tl2/bird_C_bases-T2-rtGT}{ssim}{0.897}{}{1}
\resultdef{tl2/bird_C_bases-T2-rtGT}{tides_auc_g2s}{0.615}{}{1}
\resultdef{tl2/bird_C_bases-T2-rtGT}{tides_auc_s2g}{0.926}{}{1}
\resultdef{tl2/bird_C_bases-T2-rtGT}{tides_f1}{0.666}{}{1}
\resultdef{tl2/bird_C_bases-T2-rtGT}{tides_f1_off}{0.648}{}{1}
\resultdef{tl2/bird_C_bases-T2-rtGT}{tides_f1_on}{0.685}{}{1}
\resultdef{tl2/bird_C_bases-T2-rtGT}{tides_lnn}{0.311}{}{1}
\resultdef{tl2/bird_C_bases-T2-rtGT}{tides_ratio}{0.52}{}{1}
\resultdef{tl2/bird_C_bases-T2-rtGT}{train_minutes}{75}{}{1}
\resultdef{tl2/bird_C_bases-T2-rtL}{iter_ms_p50}{122}{}{1}
\resultdef{tl2/bird_C_bases-T2-rtL}{iter_ms_p95}{190}{}{1}
\resultdef{tl2/bird_C_bases-T2-rtL}{lpips}{0.065}{}{1}
\resultdef{tl2/bird_C_bases-T2-rtL}{mask_lpips}{0.135}{}{1}
\resultdef{tl2/bird_C_bases-T2-rtL}{mask_psnr}{25.87}{}{1}
\resultdef{tl2/bird_C_bases-T2-rtL}{mask_ssim}{0.751}{}{1}
\resultdef{tl2/bird_C_bases-T2-rtL}{mid_lpips}{0.072}{}{1}
\resultdef{tl2/bird_C_bases-T2-rtL}{mid_mask_lpips}{0.156}{}{1}
\resultdef{tl2/bird_C_bases-T2-rtL}{mid_mask_psnr}{24.66}{}{1}
\resultdef{tl2/bird_C_bases-T2-rtL}{mid_mask_ssim}{0.732}{}{1}
\resultdef{tl2/bird_C_bases-T2-rtL}{mid_psnr}{31.25}{}{1}
\resultdef{tl2/bird_C_bases-T2-rtL}{mid_ssim}{0.893}{}{1}
\resultdef{tl2/bird_C_bases-T2-rtL}{n_dynamic}{35284}{}{1}
\resultdef{tl2/bird_C_bases-T2-rtL}{n_static}{85611}{}{1}
\resultdef{tl2/bird_C_bases-T2-rtL}{psnr}{32.20}{}{1}
\resultdef{tl2/bird_C_bases-T2-rtL}{ssim}{0.897}{}{1}
\resultdef{tl2/bird_C_bases-T2-rtL}{tides_auc_g2s}{0.612}{}{1}
\resultdef{tl2/bird_C_bases-T2-rtL}{tides_auc_s2g}{0.933}{}{1}
\resultdef{tl2/bird_C_bases-T2-rtL}{tides_f1}{0.667}{}{1}
\resultdef{tl2/bird_C_bases-T2-rtL}{tides_f1_off}{0.644}{}{1}
\resultdef{tl2/bird_C_bases-T2-rtL}{tides_f1_on}{0.689}{}{1}
\resultdef{tl2/bird_C_bases-T2-rtL}{tides_lnn}{0.306}{}{1}
\resultdef{tl2/bird_C_bases-T2-rtL}{tides_ratio}{0.51}{}{1}
\resultdef{tl2/bird_C_bases-T2-rtL}{train_minutes}{59}{}{1}
\resultdef{tl2/bird_C_bases-T2loc-ctrl}{iter_ms_p50}{141}{}{1}
\resultdef{tl2/bird_C_bases-T2loc-ctrl}{iter_ms_p95}{552}{}{1}
\resultdef{tl2/bird_C_bases-T2loc-ctrl}{lpips}{0.063}{}{1}
\resultdef{tl2/bird_C_bases-T2loc-ctrl}{mask_lpips}{0.132}{}{1}
\resultdef{tl2/bird_C_bases-T2loc-ctrl}{mask_psnr}{25.98}{}{1}
\resultdef{tl2/bird_C_bases-T2loc-ctrl}{mask_ssim}{0.753}{}{1}
\resultdef{tl2/bird_C_bases-T2loc-ctrl}{mid_lpips}{0.070}{}{1}
\resultdef{tl2/bird_C_bases-T2loc-ctrl}{mid_mask_lpips}{0.154}{}{1}
\resultdef{tl2/bird_C_bases-T2loc-ctrl}{mid_mask_psnr}{24.55}{}{1}
\resultdef{tl2/bird_C_bases-T2loc-ctrl}{mid_mask_ssim}{0.732}{}{1}
\resultdef{tl2/bird_C_bases-T2loc-ctrl}{mid_psnr}{31.29}{}{1}
\resultdef{tl2/bird_C_bases-T2loc-ctrl}{mid_ssim}{0.893}{}{1}
\resultdef{tl2/bird_C_bases-T2loc-ctrl}{n_dynamic}{38289}{}{1}
\resultdef{tl2/bird_C_bases-T2loc-ctrl}{n_static}{67137}{}{1}
\resultdef{tl2/bird_C_bases-T2loc-ctrl}{psnr}{32.33}{}{1}
\resultdef{tl2/bird_C_bases-T2loc-ctrl}{ssim}{0.897}{}{1}
\resultdef{tl2/bird_C_bases-T2loc-ctrl}{train_minutes}{97}{}{1}
\resultdef{tl2/bird_C_bases-T2loc-rtA}{iter_ms_p50}{276}{}{1}
\resultdef{tl2/bird_C_bases-T2loc-rtA}{iter_ms_p95}{607}{}{1}
\resultdef{tl2/bird_C_bases-T2loc-rtA}{lpips}{0.061}{}{1}
\resultdef{tl2/bird_C_bases-T2loc-rtA}{mask_lpips}{0.125}{}{1}
\resultdef{tl2/bird_C_bases-T2loc-rtA}{mask_psnr}{25.93}{}{1}
\resultdef{tl2/bird_C_bases-T2loc-rtA}{mask_ssim}{0.748}{}{1}
\resultdef{tl2/bird_C_bases-T2loc-rtA}{mid_lpips}{0.069}{}{1}
\resultdef{tl2/bird_C_bases-T2loc-rtA}{mid_mask_lpips}{0.149}{}{1}
\resultdef{tl2/bird_C_bases-T2loc-rtA}{mid_mask_psnr}{24.49}{}{1}
\resultdef{tl2/bird_C_bases-T2loc-rtA}{mid_mask_ssim}{0.726}{}{1}
\resultdef{tl2/bird_C_bases-T2loc-rtA}{mid_psnr}{31.18}{}{1}
\resultdef{tl2/bird_C_bases-T2loc-rtA}{mid_ssim}{0.892}{}{1}
\resultdef{tl2/bird_C_bases-T2loc-rtA}{n_dynamic}{46507}{}{1}
\resultdef{tl2/bird_C_bases-T2loc-rtA}{n_static}{72087}{}{1}
\resultdef{tl2/bird_C_bases-T2loc-rtA}{psnr}{32.28}{}{1}
\resultdef{tl2/bird_C_bases-T2loc-rtA}{ssim}{0.896}{}{1}
\resultdef{tl2/bird_C_bases-T2loc-rtA}{train_minutes}{130}{}{1}
\resultdef{tl2/bird_D_bases-T2-ctrl}{iter_ms_p50}{73}{}{1}
\resultdef{tl2/bird_D_bases-T2-ctrl}{iter_ms_p95}{106}{}{1}
\resultdef{tl2/bird_D_bases-T2-ctrl}{lpips}{0.096}{}{1}
\resultdef{tl2/bird_D_bases-T2-ctrl}{mask_lpips}{0.196}{}{1}
\resultdef{tl2/bird_D_bases-T2-ctrl}{mask_psnr}{23.22}{}{1}
\resultdef{tl2/bird_D_bases-T2-ctrl}{mask_ssim}{0.706}{}{1}
\resultdef{tl2/bird_D_bases-T2-ctrl}{mid_lpips}{0.112}{}{1}
\resultdef{tl2/bird_D_bases-T2-ctrl}{mid_mask_lpips}{0.229}{}{1}
\resultdef{tl2/bird_D_bases-T2-ctrl}{mid_mask_psnr}{22.54}{}{1}
\resultdef{tl2/bird_D_bases-T2-ctrl}{mid_mask_ssim}{0.711}{}{1}
\resultdef{tl2/bird_D_bases-T2-ctrl}{mid_psnr}{28.07}{}{1}
\resultdef{tl2/bird_D_bases-T2-ctrl}{mid_ssim}{0.870}{}{1}
\resultdef{tl2/bird_D_bases-T2-ctrl}{n_dynamic}{51412}{}{1}
\resultdef{tl2/bird_D_bases-T2-ctrl}{n_static}{99304}{}{1}
\resultdef{tl2/bird_D_bases-T2-ctrl}{psnr}{29.09}{}{1}
\resultdef{tl2/bird_D_bases-T2-ctrl}{ssim}{0.876}{}{1}
\resultdef{tl2/bird_D_bases-T2-ctrl}{tides_auc_g2s}{0.548}{}{1}
\resultdef{tl2/bird_D_bases-T2-ctrl}{tides_auc_s2g}{0.909}{}{1}
\resultdef{tl2/bird_D_bases-T2-ctrl}{tides_f1}{0.611}{}{1}
\resultdef{tl2/bird_D_bases-T2-ctrl}{tides_f1_off}{0.588}{}{1}
\resultdef{tl2/bird_D_bases-T2-ctrl}{tides_f1_on}{0.635}{}{1}
\resultdef{tl2/bird_D_bases-T2-ctrl}{tides_lnn}{0.349}{}{1}
\resultdef{tl2/bird_D_bases-T2-ctrl}{tides_ratio}{0.45}{}{1}
\resultdef{tl2/bird_D_bases-T2-ctrl}{train_minutes}{35}{}{1}
\resultdef{tl2/bird_D_bases-T2-rt}{iter_ms_p50}{78}{}{1}
\resultdef{tl2/bird_D_bases-T2-rt}{iter_ms_p95}{119}{}{1}
\resultdef{tl2/bird_D_bases-T2-rt}{lpips}{0.099}{}{1}
\resultdef{tl2/bird_D_bases-T2-rt}{mask_lpips}{0.205}{}{1}
\resultdef{tl2/bird_D_bases-T2-rt}{mask_psnr}{23.09}{}{1}
\resultdef{tl2/bird_D_bases-T2-rt}{mask_ssim}{0.702}{}{1}
\resultdef{tl2/bird_D_bases-T2-rt}{mid_lpips}{0.115}{}{1}
\resultdef{tl2/bird_D_bases-T2-rt}{mid_mask_lpips}{0.230}{}{1}
\resultdef{tl2/bird_D_bases-T2-rt}{mid_mask_psnr}{22.55}{}{1}
\resultdef{tl2/bird_D_bases-T2-rt}{mid_mask_ssim}{0.709}{}{1}
\resultdef{tl2/bird_D_bases-T2-rt}{mid_psnr}{28.14}{}{1}
\resultdef{tl2/bird_D_bases-T2-rt}{mid_ssim}{0.870}{}{1}
\resultdef{tl2/bird_D_bases-T2-rt}{n_dynamic}{57106}{}{1}
\resultdef{tl2/bird_D_bases-T2-rt}{n_static}{111191}{}{1}
\resultdef{tl2/bird_D_bases-T2-rt}{psnr}{29.00}{}{1}
\resultdef{tl2/bird_D_bases-T2-rt}{ssim}{0.875}{}{1}
\resultdef{tl2/bird_D_bases-T2-rt}{tides_auc_g2s}{0.549}{}{1}
\resultdef{tl2/bird_D_bases-T2-rt}{tides_auc_s2g}{0.898}{}{1}
\resultdef{tl2/bird_D_bases-T2-rt}{tides_f1}{0.612}{}{1}
\resultdef{tl2/bird_D_bases-T2-rt}{tides_f1_off}{0.590}{}{1}
\resultdef{tl2/bird_D_bases-T2-rt}{tides_f1_on}{0.633}{}{1}
\resultdef{tl2/bird_D_bases-T2-rt}{tides_lnn}{0.355}{}{1}
\resultdef{tl2/bird_D_bases-T2-rt}{tides_ratio}{0.44}{}{1}
\resultdef{tl2/bird_D_bases-T2-rt}{train_minutes}{38}{}{1}
\resultdef{tl2/bird_D_bases-T2-rtA}{iter_ms_p50}{90}{}{1}
\resultdef{tl2/bird_D_bases-T2-rtA}{iter_ms_p95}{148}{}{1}
\resultdef{tl2/bird_D_bases-T2-rtA}{lpips}{0.098}{}{1}
\resultdef{tl2/bird_D_bases-T2-rtA}{mask_lpips}{0.201}{}{1}
\resultdef{tl2/bird_D_bases-T2-rtA}{mask_psnr}{22.96}{}{1}
\resultdef{tl2/bird_D_bases-T2-rtA}{mask_ssim}{0.692}{}{1}
\resultdef{tl2/bird_D_bases-T2-rtA}{mid_lpips}{0.113}{}{1}
\resultdef{tl2/bird_D_bases-T2-rtA}{mid_mask_lpips}{0.227}{}{1}
\resultdef{tl2/bird_D_bases-T2-rtA}{mid_mask_psnr}{22.45}{}{1}
\resultdef{tl2/bird_D_bases-T2-rtA}{mid_mask_ssim}{0.697}{}{1}
\resultdef{tl2/bird_D_bases-T2-rtA}{mid_psnr}{28.10}{}{1}
\resultdef{tl2/bird_D_bases-T2-rtA}{mid_ssim}{0.868}{}{1}
\resultdef{tl2/bird_D_bases-T2-rtA}{n_dynamic}{56711}{}{1}
\resultdef{tl2/bird_D_bases-T2-rtA}{n_static}{111076}{}{1}
\resultdef{tl2/bird_D_bases-T2-rtA}{psnr}{29.02}{}{1}
\resultdef{tl2/bird_D_bases-T2-rtA}{ssim}{0.873}{}{1}
\resultdef{tl2/bird_D_bases-T2-rtA}{tides_auc_g2s}{0.561}{}{1}
\resultdef{tl2/bird_D_bases-T2-rtA}{tides_auc_s2g}{0.889}{}{1}
\resultdef{tl2/bird_D_bases-T2-rtA}{tides_f1}{0.615}{}{1}
\resultdef{tl2/bird_D_bases-T2-rtA}{tides_f1_off}{0.594}{}{1}
\resultdef{tl2/bird_D_bases-T2-rtA}{tides_f1_on}{0.637}{}{1}
\resultdef{tl2/bird_D_bases-T2-rtA}{tides_lnn}{0.354}{}{1}
\resultdef{tl2/bird_D_bases-T2-rtA}{tides_ratio}{0.46}{}{1}
\resultdef{tl2/bird_D_bases-T2-rtA}{train_minutes}{45}{}{1}
\resultdef{tl2/bird_D_bases-T2-rtG}{iter_ms_p50}{124}{}{1}
\resultdef{tl2/bird_D_bases-T2-rtG}{iter_ms_p95}{180}{}{1}
\resultdef{tl2/bird_D_bases-T2-rtG}{lpips}{0.097}{}{1}
\resultdef{tl2/bird_D_bases-T2-rtG}{mask_lpips}{0.204}{}{1}
\resultdef{tl2/bird_D_bases-T2-rtG}{mask_psnr}{23.12}{}{1}
\resultdef{tl2/bird_D_bases-T2-rtG}{mask_ssim}{0.701}{}{1}
\resultdef{tl2/bird_D_bases-T2-rtG}{mid_lpips}{0.110}{}{1}
\resultdef{tl2/bird_D_bases-T2-rtG}{mid_mask_lpips}{0.228}{}{1}
\resultdef{tl2/bird_D_bases-T2-rtG}{mid_mask_psnr}{22.76}{}{1}
\resultdef{tl2/bird_D_bases-T2-rtG}{mid_mask_ssim}{0.710}{}{1}
\resultdef{tl2/bird_D_bases-T2-rtG}{mid_psnr}{28.26}{}{1}
\resultdef{tl2/bird_D_bases-T2-rtG}{mid_ssim}{0.871}{}{1}
\resultdef{tl2/bird_D_bases-T2-rtG}{n_dynamic}{69224}{}{1}
\resultdef{tl2/bird_D_bases-T2-rtG}{n_static}{98496}{}{1}
\resultdef{tl2/bird_D_bases-T2-rtG}{psnr}{28.99}{}{1}
\resultdef{tl2/bird_D_bases-T2-rtG}{ssim}{0.875}{}{1}
\resultdef{tl2/bird_D_bases-T2-rtG}{tides_auc_g2s}{0.558}{}{1}
\resultdef{tl2/bird_D_bases-T2-rtG}{tides_auc_s2g}{0.899}{}{1}
\resultdef{tl2/bird_D_bases-T2-rtG}{tides_f1}{0.619}{}{1}
\resultdef{tl2/bird_D_bases-T2-rtG}{tides_f1_off}{0.595}{}{1}
\resultdef{tl2/bird_D_bases-T2-rtG}{tides_f1_on}{0.643}{}{1}
\resultdef{tl2/bird_D_bases-T2-rtG}{tides_lnn}{0.350}{}{1}
\resultdef{tl2/bird_D_bases-T2-rtG}{tides_ratio}{0.45}{}{1}
\resultdef{tl2/bird_D_bases-T2-rtG}{train_minutes}{58}{}{1}
\resultdef{tl2/bird_D_bases-T2-rtGA}{iter_ms_p50}{114}{}{1}
\resultdef{tl2/bird_D_bases-T2-rtGA}{iter_ms_p95}{154}{}{1}
\resultdef{tl2/bird_D_bases-T2-rtGA}{lpips}{0.097}{}{1}
\resultdef{tl2/bird_D_bases-T2-rtGA}{mask_lpips}{0.200}{}{1}
\resultdef{tl2/bird_D_bases-T2-rtGA}{mask_psnr}{22.93}{}{1}
\resultdef{tl2/bird_D_bases-T2-rtGA}{mask_ssim}{0.691}{}{1}
\resultdef{tl2/bird_D_bases-T2-rtGA}{mid_lpips}{0.111}{}{1}
\resultdef{tl2/bird_D_bases-T2-rtGA}{mid_mask_lpips}{0.226}{}{1}
\resultdef{tl2/bird_D_bases-T2-rtGA}{mid_mask_psnr}{22.33}{}{1}
\resultdef{tl2/bird_D_bases-T2-rtGA}{mid_mask_ssim}{0.699}{}{1}
\resultdef{tl2/bird_D_bases-T2-rtGA}{mid_psnr}{27.99}{}{1}
\resultdef{tl2/bird_D_bases-T2-rtGA}{mid_ssim}{0.868}{}{1}
\resultdef{tl2/bird_D_bases-T2-rtGA}{n_dynamic}{48238}{}{1}
\resultdef{tl2/bird_D_bases-T2-rtGA}{n_static}{115022}{}{1}
\resultdef{tl2/bird_D_bases-T2-rtGA}{psnr}{28.96}{}{1}
\resultdef{tl2/bird_D_bases-T2-rtGA}{ssim}{0.873}{}{1}
\resultdef{tl2/bird_D_bases-T2-rtGA}{tides_auc_g2s}{0.561}{}{1}
\resultdef{tl2/bird_D_bases-T2-rtGA}{tides_auc_s2g}{0.886}{}{1}
\resultdef{tl2/bird_D_bases-T2-rtGA}{tides_f1}{0.614}{}{1}
\resultdef{tl2/bird_D_bases-T2-rtGA}{tides_f1_off}{0.589}{}{1}
\resultdef{tl2/bird_D_bases-T2-rtGA}{tides_f1_on}{0.639}{}{1}
\resultdef{tl2/bird_D_bases-T2-rtGA}{tides_lnn}{0.357}{}{1}
\resultdef{tl2/bird_D_bases-T2-rtGA}{tides_ratio}{0.47}{}{1}
\resultdef{tl2/bird_D_bases-T2-rtGA}{train_minutes}{51}{}{1}
\resultdef{tl2/bird_D_bases-T2-rtGR}{iter_ms_p50}{132}{}{1}
\resultdef{tl2/bird_D_bases-T2-rtGR}{iter_ms_p95}{188}{}{1}
\resultdef{tl2/bird_D_bases-T2-rtGR}{lpips}{0.098}{}{1}
\resultdef{tl2/bird_D_bases-T2-rtGR}{mask_lpips}{0.200}{}{1}
\resultdef{tl2/bird_D_bases-T2-rtGR}{mask_psnr}{23.16}{}{1}
\resultdef{tl2/bird_D_bases-T2-rtGR}{mask_ssim}{0.700}{}{1}
\resultdef{tl2/bird_D_bases-T2-rtGR}{mid_lpips}{0.111}{}{1}
\resultdef{tl2/bird_D_bases-T2-rtGR}{mid_mask_lpips}{0.224}{}{1}
\resultdef{tl2/bird_D_bases-T2-rtGR}{mid_mask_psnr}{22.70}{}{1}
\resultdef{tl2/bird_D_bases-T2-rtGR}{mid_mask_ssim}{0.711}{}{1}
\resultdef{tl2/bird_D_bases-T2-rtGR}{mid_psnr}{28.13}{}{1}
\resultdef{tl2/bird_D_bases-T2-rtGR}{mid_ssim}{0.871}{}{1}
\resultdef{tl2/bird_D_bases-T2-rtGR}{n_dynamic}{49237}{}{1}
\resultdef{tl2/bird_D_bases-T2-rtGR}{n_static}{114838}{}{1}
\resultdef{tl2/bird_D_bases-T2-rtGR}{psnr}{29.01}{}{1}
\resultdef{tl2/bird_D_bases-T2-rtGR}{ssim}{0.875}{}{1}
\resultdef{tl2/bird_D_bases-T2-rtGR}{tides_auc_g2s}{0.560}{}{1}
\resultdef{tl2/bird_D_bases-T2-rtGR}{tides_auc_s2g}{0.903}{}{1}
\resultdef{tl2/bird_D_bases-T2-rtGR}{tides_f1}{0.623}{}{1}
\resultdef{tl2/bird_D_bases-T2-rtGR}{tides_f1_off}{0.599}{}{1}
\resultdef{tl2/bird_D_bases-T2-rtGR}{tides_f1_on}{0.647}{}{1}
\resultdef{tl2/bird_D_bases-T2-rtGR}{tides_lnn}{0.347}{}{1}
\resultdef{tl2/bird_D_bases-T2-rtGR}{tides_ratio}{0.45}{}{1}
\resultdef{tl2/bird_D_bases-T2-rtGR}{train_minutes}{61}{}{1}
\resultdef{tl2/bird_D_bases-T2-rtGS}{iter_ms_p50}{122}{}{1}
\resultdef{tl2/bird_D_bases-T2-rtGS}{iter_ms_p95}{176}{}{1}
\resultdef{tl2/bird_D_bases-T2-rtGS}{lpips}{0.099}{}{1}
\resultdef{tl2/bird_D_bases-T2-rtGS}{mask_lpips}{0.203}{}{1}
\resultdef{tl2/bird_D_bases-T2-rtGS}{mask_psnr}{23.07}{}{1}
\resultdef{tl2/bird_D_bases-T2-rtGS}{mask_ssim}{0.698}{}{1}
\resultdef{tl2/bird_D_bases-T2-rtGS}{mid_lpips}{0.114}{}{1}
\resultdef{tl2/bird_D_bases-T2-rtGS}{mid_mask_lpips}{0.227}{}{1}
\resultdef{tl2/bird_D_bases-T2-rtGS}{mid_mask_psnr}{22.48}{}{1}
\resultdef{tl2/bird_D_bases-T2-rtGS}{mid_mask_ssim}{0.708}{}{1}
\resultdef{tl2/bird_D_bases-T2-rtGS}{mid_psnr}{28.07}{}{1}
\resultdef{tl2/bird_D_bases-T2-rtGS}{mid_ssim}{0.869}{}{1}
\resultdef{tl2/bird_D_bases-T2-rtGS}{n_dynamic}{61188}{}{1}
\resultdef{tl2/bird_D_bases-T2-rtGS}{n_static}{100072}{}{1}
\resultdef{tl2/bird_D_bases-T2-rtGS}{psnr}{29.02}{}{1}
\resultdef{tl2/bird_D_bases-T2-rtGS}{ssim}{0.874}{}{1}
\resultdef{tl2/bird_D_bases-T2-rtGS}{tides_auc_g2s}{0.558}{}{1}
\resultdef{tl2/bird_D_bases-T2-rtGS}{tides_auc_s2g}{0.905}{}{1}
\resultdef{tl2/bird_D_bases-T2-rtGS}{tides_f1}{0.620}{}{1}
\resultdef{tl2/bird_D_bases-T2-rtGS}{tides_f1_off}{0.597}{}{1}
\resultdef{tl2/bird_D_bases-T2-rtGS}{tides_f1_on}{0.643}{}{1}
\resultdef{tl2/bird_D_bases-T2-rtGS}{tides_lnn}{0.348}{}{1}
\resultdef{tl2/bird_D_bases-T2-rtGS}{tides_ratio}{0.45}{}{1}
\resultdef{tl2/bird_D_bases-T2-rtGS}{train_minutes}{58}{}{1}
\resultdef{tl2/bird_D_bases-T2-rtGT}{iter_ms_p50}{102}{}{1}
\resultdef{tl2/bird_D_bases-T2-rtGT}{iter_ms_p95}{142}{}{1}
\resultdef{tl2/bird_D_bases-T2-rtGT}{lpips}{0.098}{}{1}
\resultdef{tl2/bird_D_bases-T2-rtGT}{mask_lpips}{0.205}{}{1}
\resultdef{tl2/bird_D_bases-T2-rtGT}{mask_psnr}{22.85}{}{1}
\resultdef{tl2/bird_D_bases-T2-rtGT}{mask_ssim}{0.694}{}{1}
\resultdef{tl2/bird_D_bases-T2-rtGT}{mid_lpips}{0.116}{}{1}
\resultdef{tl2/bird_D_bases-T2-rtGT}{mid_mask_lpips}{0.238}{}{1}
\resultdef{tl2/bird_D_bases-T2-rtGT}{mid_mask_psnr}{22.16}{}{1}
\resultdef{tl2/bird_D_bases-T2-rtGT}{mid_mask_ssim}{0.700}{}{1}
\resultdef{tl2/bird_D_bases-T2-rtGT}{mid_psnr}{27.97}{}{1}
\resultdef{tl2/bird_D_bases-T2-rtGT}{mid_ssim}{0.867}{}{1}
\resultdef{tl2/bird_D_bases-T2-rtGT}{n_dynamic}{52777}{}{1}
\resultdef{tl2/bird_D_bases-T2-rtGT}{n_static}{103118}{}{1}
\resultdef{tl2/bird_D_bases-T2-rtGT}{psnr}{29.06}{}{1}
\resultdef{tl2/bird_D_bases-T2-rtGT}{ssim}{0.874}{}{1}
\resultdef{tl2/bird_D_bases-T2-rtGT}{tides_auc_g2s}{0.548}{}{1}
\resultdef{tl2/bird_D_bases-T2-rtGT}{tides_auc_s2g}{0.870}{}{1}
\resultdef{tl2/bird_D_bases-T2-rtGT}{tides_f1}{0.602}{}{1}
\resultdef{tl2/bird_D_bases-T2-rtGT}{tides_f1_off}{0.580}{}{1}
\resultdef{tl2/bird_D_bases-T2-rtGT}{tides_f1_on}{0.623}{}{1}
\resultdef{tl2/bird_D_bases-T2-rtGT}{tides_lnn}{0.372}{}{1}
\resultdef{tl2/bird_D_bases-T2-rtGT}{tides_ratio}{0.46}{}{1}
\resultdef{tl2/bird_D_bases-T2-rtGT}{train_minutes}{47}{}{1}
\resultdef{tl2/bird_D_bases-T2-rtL}{iter_ms_p50}{78}{}{1}
\resultdef{tl2/bird_D_bases-T2-rtL}{iter_ms_p95}{118}{}{1}
\resultdef{tl2/bird_D_bases-T2-rtL}{lpips}{0.098}{}{1}
\resultdef{tl2/bird_D_bases-T2-rtL}{mask_lpips}{0.200}{}{1}
\resultdef{tl2/bird_D_bases-T2-rtL}{mask_psnr}{23.16}{}{1}
\resultdef{tl2/bird_D_bases-T2-rtL}{mask_ssim}{0.703}{}{1}
\resultdef{tl2/bird_D_bases-T2-rtL}{mid_lpips}{0.113}{}{1}
\resultdef{tl2/bird_D_bases-T2-rtL}{mid_mask_lpips}{0.225}{}{1}
\resultdef{tl2/bird_D_bases-T2-rtL}{mid_mask_psnr}{22.64}{}{1}
\resultdef{tl2/bird_D_bases-T2-rtL}{mid_mask_ssim}{0.711}{}{1}
\resultdef{tl2/bird_D_bases-T2-rtL}{mid_psnr}{28.05}{}{1}
\resultdef{tl2/bird_D_bases-T2-rtL}{mid_ssim}{0.870}{}{1}
\resultdef{tl2/bird_D_bases-T2-rtL}{n_dynamic}{61142}{}{1}
\resultdef{tl2/bird_D_bases-T2-rtL}{n_static}{94116}{}{1}
\resultdef{tl2/bird_D_bases-T2-rtL}{psnr}{28.93}{}{1}
\resultdef{tl2/bird_D_bases-T2-rtL}{ssim}{0.875}{}{1}
\resultdef{tl2/bird_D_bases-T2-rtL}{tides_auc_g2s}{0.553}{}{1}
\resultdef{tl2/bird_D_bases-T2-rtL}{tides_auc_s2g}{0.908}{}{1}
\resultdef{tl2/bird_D_bases-T2-rtL}{tides_f1}{0.617}{}{1}
\resultdef{tl2/bird_D_bases-T2-rtL}{tides_f1_off}{0.594}{}{1}
\resultdef{tl2/bird_D_bases-T2-rtL}{tides_f1_on}{0.640}{}{1}
\resultdef{tl2/bird_D_bases-T2-rtL}{tides_lnn}{0.349}{}{1}
\resultdef{tl2/bird_D_bases-T2-rtL}{tides_ratio}{0.44}{}{1}
\resultdef{tl2/bird_D_bases-T2-rtL}{train_minutes}{37}{}{1}
\resultdef{tl2/bird_D_bases-T2loc-ctrl}{iter_ms_p50}{110}{}{1}
\resultdef{tl2/bird_D_bases-T2loc-ctrl}{iter_ms_p95}{542}{}{1}
\resultdef{tl2/bird_D_bases-T2loc-ctrl}{lpips}{0.095}{}{1}
\resultdef{tl2/bird_D_bases-T2loc-ctrl}{mask_lpips}{0.200}{}{1}
\resultdef{tl2/bird_D_bases-T2loc-ctrl}{mask_psnr}{23.10}{}{1}
\resultdef{tl2/bird_D_bases-T2loc-ctrl}{mask_ssim}{0.705}{}{1}
\resultdef{tl2/bird_D_bases-T2loc-ctrl}{mid_lpips}{0.112}{}{1}
\resultdef{tl2/bird_D_bases-T2loc-ctrl}{mid_mask_lpips}{0.231}{}{1}
\resultdef{tl2/bird_D_bases-T2loc-ctrl}{mid_mask_psnr}{22.47}{}{1}
\resultdef{tl2/bird_D_bases-T2loc-ctrl}{mid_mask_ssim}{0.711}{}{1}
\resultdef{tl2/bird_D_bases-T2loc-ctrl}{mid_psnr}{28.15}{}{1}
\resultdef{tl2/bird_D_bases-T2loc-ctrl}{mid_ssim}{0.871}{}{1}
\resultdef{tl2/bird_D_bases-T2loc-ctrl}{n_dynamic}{58634}{}{1}
\resultdef{tl2/bird_D_bases-T2loc-ctrl}{n_static}{107099}{}{1}
\resultdef{tl2/bird_D_bases-T2loc-ctrl}{psnr}{29.17}{}{1}
\resultdef{tl2/bird_D_bases-T2loc-ctrl}{ssim}{0.877}{}{1}
\resultdef{tl2/bird_D_bases-T2loc-ctrl}{train_minutes}{91}{}{1}
\resultdef{tl2/bird_D_bases-T2loc-rtG}{iter_ms_p50}{301}{}{1}
\resultdef{tl2/bird_D_bases-T2loc-rtG}{iter_ms_p95}{592}{}{1}
\resultdef{tl2/bird_D_bases-T2loc-rtG}{lpips}{0.099}{}{1}
\resultdef{tl2/bird_D_bases-T2loc-rtG}{mask_lpips}{0.210}{}{1}
\resultdef{tl2/bird_D_bases-T2loc-rtG}{mask_psnr}{23.01}{}{1}
\resultdef{tl2/bird_D_bases-T2loc-rtG}{mask_ssim}{0.696}{}{1}
\resultdef{tl2/bird_D_bases-T2loc-rtG}{mid_lpips}{0.112}{}{1}
\resultdef{tl2/bird_D_bases-T2loc-rtG}{mid_mask_lpips}{0.234}{}{1}
\resultdef{tl2/bird_D_bases-T2loc-rtG}{mid_mask_psnr}{22.58}{}{1}
\resultdef{tl2/bird_D_bases-T2loc-rtG}{mid_mask_ssim}{0.706}{}{1}
\resultdef{tl2/bird_D_bases-T2loc-rtG}{mid_psnr}{28.14}{}{1}
\resultdef{tl2/bird_D_bases-T2loc-rtG}{mid_ssim}{0.870}{}{1}
\resultdef{tl2/bird_D_bases-T2loc-rtG}{n_dynamic}{69052}{}{1}
\resultdef{tl2/bird_D_bases-T2loc-rtG}{n_static}{103278}{}{1}
\resultdef{tl2/bird_D_bases-T2loc-rtG}{psnr}{29.01}{}{1}
\resultdef{tl2/bird_D_bases-T2loc-rtG}{ssim}{0.875}{}{1}
\resultdef{tl2/bird_D_bases-T2loc-rtG}{train_minutes}{133}{}{1}
\resultdef{tl2/bird_D_bases-T2loc-rtGA}{iter_ms_p50}{120}{}{1}
\resultdef{tl2/bird_D_bases-T2loc-rtGA}{iter_ms_p95}{599}{}{1}
\resultdef{tl2/bird_D_bases-T2loc-rtGA}{lpips}{0.094}{}{1}
\resultdef{tl2/bird_D_bases-T2loc-rtGA}{mask_lpips}{0.194}{}{1}
\resultdef{tl2/bird_D_bases-T2loc-rtGA}{mask_psnr}{23.00}{}{1}
\resultdef{tl2/bird_D_bases-T2loc-rtGA}{mask_ssim}{0.693}{}{1}
\resultdef{tl2/bird_D_bases-T2loc-rtGA}{mid_lpips}{0.109}{}{1}
\resultdef{tl2/bird_D_bases-T2loc-rtGA}{mid_mask_lpips}{0.222}{}{1}
\resultdef{tl2/bird_D_bases-T2loc-rtGA}{mid_mask_psnr}{22.26}{}{1}
\resultdef{tl2/bird_D_bases-T2loc-rtGA}{mid_mask_ssim}{0.698}{}{1}
\resultdef{tl2/bird_D_bases-T2loc-rtGA}{mid_psnr}{28.07}{}{1}
\resultdef{tl2/bird_D_bases-T2loc-rtGA}{mid_ssim}{0.868}{}{1}
\resultdef{tl2/bird_D_bases-T2loc-rtGA}{n_dynamic}{68853}{}{1}
\resultdef{tl2/bird_D_bases-T2loc-rtGA}{n_static}{89848}{}{1}
\resultdef{tl2/bird_D_bases-T2loc-rtGA}{psnr}{29.11}{}{1}
\resultdef{tl2/bird_D_bases-T2loc-rtGA}{ssim}{0.874}{}{1}
\resultdef{tl2/bird_D_bases-T2loc-rtGA}{train_minutes}{103}{}{1}
\resultdef{tl2/excavator_C_bases-T2-ctrl}{iter_ms_p50}{83}{}{1}
\resultdef{tl2/excavator_C_bases-T2-ctrl}{iter_ms_p95}{118}{}{1}
\resultdef{tl2/excavator_C_bases-T2-ctrl}{lpips}{0.095}{}{1}
\resultdef{tl2/excavator_C_bases-T2-ctrl}{mask_lpips}{0.134}{}{1}
\resultdef{tl2/excavator_C_bases-T2-ctrl}{mask_psnr}{26.47}{}{1}
\resultdef{tl2/excavator_C_bases-T2-ctrl}{mask_ssim}{0.797}{}{1}
\resultdef{tl2/excavator_C_bases-T2-ctrl}{mid_lpips}{0.108}{}{1}
\resultdef{tl2/excavator_C_bases-T2-ctrl}{mid_mask_lpips}{0.156}{}{1}
\resultdef{tl2/excavator_C_bases-T2-ctrl}{mid_mask_psnr}{25.32}{}{1}
\resultdef{tl2/excavator_C_bases-T2-ctrl}{mid_mask_ssim}{0.775}{}{1}
\resultdef{tl2/excavator_C_bases-T2-ctrl}{mid_psnr}{30.24}{}{1}
\resultdef{tl2/excavator_C_bases-T2-ctrl}{mid_ssim}{0.904}{}{1}
\resultdef{tl2/excavator_C_bases-T2-ctrl}{n_dynamic}{37919}{}{1}
\resultdef{tl2/excavator_C_bases-T2-ctrl}{n_static}{43855}{}{1}
\resultdef{tl2/excavator_C_bases-T2-ctrl}{psnr}{31.21}{}{1}
\resultdef{tl2/excavator_C_bases-T2-ctrl}{ssim}{0.911}{}{1}
\resultdef{tl2/excavator_C_bases-T2-ctrl}{tides_auc_g2s}{0.595}{}{1}
\resultdef{tl2/excavator_C_bases-T2-ctrl}{tides_auc_s2g}{0.884}{}{1}
\resultdef{tl2/excavator_C_bases-T2-ctrl}{tides_f1}{0.627}{}{1}
\resultdef{tl2/excavator_C_bases-T2-ctrl}{tides_f1_off}{0.626}{}{1}
\resultdef{tl2/excavator_C_bases-T2-ctrl}{tides_f1_on}{0.629}{}{1}
\resultdef{tl2/excavator_C_bases-T2-ctrl}{tides_lnn}{0.352}{}{1}
\resultdef{tl2/excavator_C_bases-T2-ctrl}{tides_ratio}{0.48}{}{1}
\resultdef{tl2/excavator_C_bases-T2-ctrl}{train_minutes}{39}{}{1}
\resultdef{tl2/excavator_C_bases-T2-rt}{iter_ms_p50}{135}{}{1}
\resultdef{tl2/excavator_C_bases-T2-rt}{iter_ms_p95}{187}{}{1}
\resultdef{tl2/excavator_C_bases-T2-rt}{lpips}{0.094}{}{1}
\resultdef{tl2/excavator_C_bases-T2-rt}{mask_lpips}{0.133}{}{1}
\resultdef{tl2/excavator_C_bases-T2-rt}{mask_psnr}{26.32}{}{1}
\resultdef{tl2/excavator_C_bases-T2-rt}{mask_ssim}{0.797}{}{1}
\resultdef{tl2/excavator_C_bases-T2-rt}{mid_lpips}{0.107}{}{1}
\resultdef{tl2/excavator_C_bases-T2-rt}{mid_mask_lpips}{0.156}{}{1}
\resultdef{tl2/excavator_C_bases-T2-rt}{mid_mask_psnr}{25.13}{}{1}
\resultdef{tl2/excavator_C_bases-T2-rt}{mid_mask_ssim}{0.776}{}{1}
\resultdef{tl2/excavator_C_bases-T2-rt}{mid_psnr}{30.15}{}{1}
\resultdef{tl2/excavator_C_bases-T2-rt}{mid_ssim}{0.907}{}{1}
\resultdef{tl2/excavator_C_bases-T2-rt}{n_dynamic}{31098}{}{1}
\resultdef{tl2/excavator_C_bases-T2-rt}{n_static}{51403}{}{1}
\resultdef{tl2/excavator_C_bases-T2-rt}{psnr}{31.22}{}{1}
\resultdef{tl2/excavator_C_bases-T2-rt}{ssim}{0.914}{}{1}
\resultdef{tl2/excavator_C_bases-T2-rt}{tides_auc_g2s}{0.599}{}{1}
\resultdef{tl2/excavator_C_bases-T2-rt}{tides_auc_s2g}{0.877}{}{1}
\resultdef{tl2/excavator_C_bases-T2-rt}{tides_f1}{0.627}{}{1}
\resultdef{tl2/excavator_C_bases-T2-rt}{tides_f1_off}{0.626}{}{1}
\resultdef{tl2/excavator_C_bases-T2-rt}{tides_f1_on}{0.628}{}{1}
\resultdef{tl2/excavator_C_bases-T2-rt}{tides_lnn}{0.354}{}{1}
\resultdef{tl2/excavator_C_bases-T2-rt}{tides_ratio}{0.50}{}{1}
\resultdef{tl2/excavator_C_bases-T2-rt}{train_minutes}{63}{}{1}
\resultdef{tl2/excavator_C_bases-T2-rtA}{iter_ms_p50}{151}{}{1}
\resultdef{tl2/excavator_C_bases-T2-rtA}{iter_ms_p95}{228}{}{1}
\resultdef{tl2/excavator_C_bases-T2-rtA}{lpips}{0.091}{}{1}
\resultdef{tl2/excavator_C_bases-T2-rtA}{mask_lpips}{0.129}{}{1}
\resultdef{tl2/excavator_C_bases-T2-rtA}{mask_psnr}{26.47}{}{1}
\resultdef{tl2/excavator_C_bases-T2-rtA}{mask_ssim}{0.799}{}{1}
\resultdef{tl2/excavator_C_bases-T2-rtA}{mid_lpips}{0.106}{}{1}
\resultdef{tl2/excavator_C_bases-T2-rtA}{mid_mask_lpips}{0.152}{}{1}
\resultdef{tl2/excavator_C_bases-T2-rtA}{mid_mask_psnr}{25.19}{}{1}
\resultdef{tl2/excavator_C_bases-T2-rtA}{mid_mask_ssim}{0.775}{}{1}
\resultdef{tl2/excavator_C_bases-T2-rtA}{mid_psnr}{30.01}{}{1}
\resultdef{tl2/excavator_C_bases-T2-rtA}{mid_ssim}{0.907}{}{1}
\resultdef{tl2/excavator_C_bases-T2-rtA}{n_dynamic}{33817}{}{1}
\resultdef{tl2/excavator_C_bases-T2-rtA}{n_static}{54169}{}{1}
\resultdef{tl2/excavator_C_bases-T2-rtA}{psnr}{31.18}{}{1}
\resultdef{tl2/excavator_C_bases-T2-rtA}{ssim}{0.915}{}{1}
\resultdef{tl2/excavator_C_bases-T2-rtA}{tides_auc_g2s}{0.610}{}{1}
\resultdef{tl2/excavator_C_bases-T2-rtA}{tides_auc_s2g}{0.869}{}{1}
\resultdef{tl2/excavator_C_bases-T2-rtA}{tides_f1}{0.631}{}{1}
\resultdef{tl2/excavator_C_bases-T2-rtA}{tides_f1_off}{0.627}{}{1}
\resultdef{tl2/excavator_C_bases-T2-rtA}{tides_f1_on}{0.636}{}{1}
\resultdef{tl2/excavator_C_bases-T2-rtA}{tides_lnn}{0.354}{}{1}
\resultdef{tl2/excavator_C_bases-T2-rtA}{tides_ratio}{0.51}{}{1}
\resultdef{tl2/excavator_C_bases-T2-rtA}{train_minutes}{73}{}{1}
\resultdef{tl2/excavator_C_bases-T2-rtG}{iter_ms_p50}{134}{}{1}
\resultdef{tl2/excavator_C_bases-T2-rtG}{iter_ms_p95}{185}{}{1}
\resultdef{tl2/excavator_C_bases-T2-rtG}{lpips}{0.097}{}{1}
\resultdef{tl2/excavator_C_bases-T2-rtG}{mask_lpips}{0.143}{}{1}
\resultdef{tl2/excavator_C_bases-T2-rtG}{mask_psnr}{25.92}{}{1}
\resultdef{tl2/excavator_C_bases-T2-rtG}{mask_ssim}{0.788}{}{1}
\resultdef{tl2/excavator_C_bases-T2-rtG}{mid_lpips}{0.107}{}{1}
\resultdef{tl2/excavator_C_bases-T2-rtG}{mid_mask_lpips}{0.158}{}{1}
\resultdef{tl2/excavator_C_bases-T2-rtG}{mid_mask_psnr}{25.06}{}{1}
\resultdef{tl2/excavator_C_bases-T2-rtG}{mid_mask_ssim}{0.771}{}{1}
\resultdef{tl2/excavator_C_bases-T2-rtG}{mid_psnr}{30.15}{}{1}
\resultdef{tl2/excavator_C_bases-T2-rtG}{mid_ssim}{0.906}{}{1}
\resultdef{tl2/excavator_C_bases-T2-rtG}{n_dynamic}{31310}{}{1}
\resultdef{tl2/excavator_C_bases-T2-rtG}{n_static}{50420}{}{1}
\resultdef{tl2/excavator_C_bases-T2-rtG}{psnr}{30.88}{}{1}
\resultdef{tl2/excavator_C_bases-T2-rtG}{ssim}{0.912}{}{1}
\resultdef{tl2/excavator_C_bases-T2-rtG}{tides_auc_g2s}{0.601}{}{1}
\resultdef{tl2/excavator_C_bases-T2-rtG}{tides_auc_s2g}{0.882}{}{1}
\resultdef{tl2/excavator_C_bases-T2-rtG}{tides_f1}{0.630}{}{1}
\resultdef{tl2/excavator_C_bases-T2-rtG}{tides_f1_off}{0.628}{}{1}
\resultdef{tl2/excavator_C_bases-T2-rtG}{tides_f1_on}{0.631}{}{1}
\resultdef{tl2/excavator_C_bases-T2-rtG}{tides_lnn}{0.351}{}{1}
\resultdef{tl2/excavator_C_bases-T2-rtG}{tides_ratio}{0.49}{}{1}
\resultdef{tl2/excavator_C_bases-T2-rtG}{train_minutes}{62}{}{1}
\resultdef{tl2/excavator_C_bases-T2-rtGA}{iter_ms_p50}{120}{}{1}
\resultdef{tl2/excavator_C_bases-T2-rtGA}{iter_ms_p95}{159}{}{1}
\resultdef{tl2/excavator_C_bases-T2-rtGA}{lpips}{0.087}{}{1}
\resultdef{tl2/excavator_C_bases-T2-rtGA}{mask_lpips}{0.123}{}{1}
\resultdef{tl2/excavator_C_bases-T2-rtGA}{mask_psnr}{26.43}{}{1}
\resultdef{tl2/excavator_C_bases-T2-rtGA}{mask_ssim}{0.797}{}{1}
\resultdef{tl2/excavator_C_bases-T2-rtGA}{mid_lpips}{0.101}{}{1}
\resultdef{tl2/excavator_C_bases-T2-rtGA}{mid_mask_lpips}{0.145}{}{1}
\resultdef{tl2/excavator_C_bases-T2-rtGA}{mid_mask_psnr}{25.11}{}{1}
\resultdef{tl2/excavator_C_bases-T2-rtGA}{mid_mask_ssim}{0.773}{}{1}
\resultdef{tl2/excavator_C_bases-T2-rtGA}{mid_psnr}{30.16}{}{1}
\resultdef{tl2/excavator_C_bases-T2-rtGA}{mid_ssim}{0.907}{}{1}
\resultdef{tl2/excavator_C_bases-T2-rtGA}{n_dynamic}{35662}{}{1}
\resultdef{tl2/excavator_C_bases-T2-rtGA}{n_static}{49115}{}{1}
\resultdef{tl2/excavator_C_bases-T2-rtGA}{psnr}{31.38}{}{1}
\resultdef{tl2/excavator_C_bases-T2-rtGA}{ssim}{0.914}{}{1}
\resultdef{tl2/excavator_C_bases-T2-rtGA}{tides_auc_g2s}{0.623}{}{1}
\resultdef{tl2/excavator_C_bases-T2-rtGA}{tides_auc_s2g}{0.864}{}{1}
\resultdef{tl2/excavator_C_bases-T2-rtGA}{tides_f1}{0.636}{}{1}
\resultdef{tl2/excavator_C_bases-T2-rtGA}{tides_f1_off}{0.634}{}{1}
\resultdef{tl2/excavator_C_bases-T2-rtGA}{tides_f1_on}{0.638}{}{1}
\resultdef{tl2/excavator_C_bases-T2-rtGA}{tides_lnn}{0.353}{}{1}
\resultdef{tl2/excavator_C_bases-T2-rtGA}{tides_ratio}{0.54}{}{1}
\resultdef{tl2/excavator_C_bases-T2-rtGA}{train_minutes}{55}{}{1}
\resultdef{tl2/excavator_C_bases-T2-rtGR}{iter_ms_p50}{94}{}{1}
\resultdef{tl2/excavator_C_bases-T2-rtGR}{iter_ms_p95}{132}{}{1}
\resultdef{tl2/excavator_C_bases-T2-rtGR}{lpips}{0.098}{}{1}
\resultdef{tl2/excavator_C_bases-T2-rtGR}{mask_lpips}{0.143}{}{1}
\resultdef{tl2/excavator_C_bases-T2-rtGR}{mask_psnr}{25.82}{}{1}
\resultdef{tl2/excavator_C_bases-T2-rtGR}{mask_ssim}{0.786}{}{1}
\resultdef{tl2/excavator_C_bases-T2-rtGR}{mid_lpips}{0.107}{}{1}
\resultdef{tl2/excavator_C_bases-T2-rtGR}{mid_mask_lpips}{0.158}{}{1}
\resultdef{tl2/excavator_C_bases-T2-rtGR}{mid_mask_psnr}{25.05}{}{1}
\resultdef{tl2/excavator_C_bases-T2-rtGR}{mid_mask_ssim}{0.771}{}{1}
\resultdef{tl2/excavator_C_bases-T2-rtGR}{mid_psnr}{30.18}{}{1}
\resultdef{tl2/excavator_C_bases-T2-rtGR}{mid_ssim}{0.906}{}{1}
\resultdef{tl2/excavator_C_bases-T2-rtGR}{n_dynamic}{35621}{}{1}
\resultdef{tl2/excavator_C_bases-T2-rtGR}{n_static}{49815}{}{1}
\resultdef{tl2/excavator_C_bases-T2-rtGR}{psnr}{30.85}{}{1}
\resultdef{tl2/excavator_C_bases-T2-rtGR}{ssim}{0.911}{}{1}
\resultdef{tl2/excavator_C_bases-T2-rtGR}{tides_auc_g2s}{0.601}{}{1}
\resultdef{tl2/excavator_C_bases-T2-rtGR}{tides_auc_s2g}{0.887}{}{1}
\resultdef{tl2/excavator_C_bases-T2-rtGR}{tides_f1}{0.632}{}{1}
\resultdef{tl2/excavator_C_bases-T2-rtGR}{tides_f1_off}{0.632}{}{1}
\resultdef{tl2/excavator_C_bases-T2-rtGR}{tides_f1_on}{0.633}{}{1}
\resultdef{tl2/excavator_C_bases-T2-rtGR}{tides_lnn}{0.347}{}{1}
\resultdef{tl2/excavator_C_bases-T2-rtGR}{tides_ratio}{0.49}{}{1}
\resultdef{tl2/excavator_C_bases-T2-rtGR}{train_minutes}{43}{}{1}
\resultdef{tl2/excavator_C_bases-T2-rtGS}{iter_ms_p50}{134}{}{1}
\resultdef{tl2/excavator_C_bases-T2-rtGS}{iter_ms_p95}{186}{}{1}
\resultdef{tl2/excavator_C_bases-T2-rtGS}{lpips}{0.096}{}{1}
\resultdef{tl2/excavator_C_bases-T2-rtGS}{mask_lpips}{0.140}{}{1}
\resultdef{tl2/excavator_C_bases-T2-rtGS}{mask_psnr}{26.09}{}{1}
\resultdef{tl2/excavator_C_bases-T2-rtGS}{mask_ssim}{0.791}{}{1}
\resultdef{tl2/excavator_C_bases-T2-rtGS}{mid_lpips}{0.108}{}{1}
\resultdef{tl2/excavator_C_bases-T2-rtGS}{mid_mask_lpips}{0.160}{}{1}
\resultdef{tl2/excavator_C_bases-T2-rtGS}{mid_mask_psnr}{25.10}{}{1}
\resultdef{tl2/excavator_C_bases-T2-rtGS}{mid_mask_ssim}{0.771}{}{1}
\resultdef{tl2/excavator_C_bases-T2-rtGS}{mid_psnr}{30.15}{}{1}
\resultdef{tl2/excavator_C_bases-T2-rtGS}{mid_ssim}{0.905}{}{1}
\resultdef{tl2/excavator_C_bases-T2-rtGS}{n_dynamic}{34276}{}{1}
\resultdef{tl2/excavator_C_bases-T2-rtGS}{n_static}{48189}{}{1}
\resultdef{tl2/excavator_C_bases-T2-rtGS}{psnr}{31.01}{}{1}
\resultdef{tl2/excavator_C_bases-T2-rtGS}{ssim}{0.911}{}{1}
\resultdef{tl2/excavator_C_bases-T2-rtGS}{tides_auc_g2s}{0.599}{}{1}
\resultdef{tl2/excavator_C_bases-T2-rtGS}{tides_auc_s2g}{0.883}{}{1}
\resultdef{tl2/excavator_C_bases-T2-rtGS}{tides_f1}{0.626}{}{1}
\resultdef{tl2/excavator_C_bases-T2-rtGS}{tides_f1_off}{0.627}{}{1}
\resultdef{tl2/excavator_C_bases-T2-rtGS}{tides_f1_on}{0.626}{}{1}
\resultdef{tl2/excavator_C_bases-T2-rtGS}{tides_lnn}{0.350}{}{1}
\resultdef{tl2/excavator_C_bases-T2-rtGS}{tides_ratio}{0.49}{}{1}
\resultdef{tl2/excavator_C_bases-T2-rtGS}{train_minutes}{63}{}{1}
\resultdef{tl2/excavator_C_bases-T2-rtGT}{iter_ms_p50}{190}{}{1}
\resultdef{tl2/excavator_C_bases-T2-rtGT}{iter_ms_p95}{250}{}{1}
\resultdef{tl2/excavator_C_bases-T2-rtGT}{lpips}{0.086}{}{1}
\resultdef{tl2/excavator_C_bases-T2-rtGT}{mask_lpips}{0.123}{}{1}
\resultdef{tl2/excavator_C_bases-T2-rtGT}{mask_psnr}{26.45}{}{1}
\resultdef{tl2/excavator_C_bases-T2-rtGT}{mask_ssim}{0.796}{}{1}
\resultdef{tl2/excavator_C_bases-T2-rtGT}{mid_lpips}{0.102}{}{1}
\resultdef{tl2/excavator_C_bases-T2-rtGT}{mid_mask_lpips}{0.146}{}{1}
\resultdef{tl2/excavator_C_bases-T2-rtGT}{mid_mask_psnr}{24.95}{}{1}
\resultdef{tl2/excavator_C_bases-T2-rtGT}{mid_mask_ssim}{0.771}{}{1}
\resultdef{tl2/excavator_C_bases-T2-rtGT}{mid_psnr}{30.23}{}{1}
\resultdef{tl2/excavator_C_bases-T2-rtGT}{mid_ssim}{0.906}{}{1}
\resultdef{tl2/excavator_C_bases-T2-rtGT}{n_dynamic}{34790}{}{1}
\resultdef{tl2/excavator_C_bases-T2-rtGT}{n_static}{45252}{}{1}
\resultdef{tl2/excavator_C_bases-T2-rtGT}{psnr}{31.53}{}{1}
\resultdef{tl2/excavator_C_bases-T2-rtGT}{ssim}{0.914}{}{1}
\resultdef{tl2/excavator_C_bases-T2-rtGT}{tides_auc_g2s}{0.620}{}{1}
\resultdef{tl2/excavator_C_bases-T2-rtGT}{tides_auc_s2g}{0.851}{}{1}
\resultdef{tl2/excavator_C_bases-T2-rtGT}{tides_f1}{0.629}{}{1}
\resultdef{tl2/excavator_C_bases-T2-rtGT}{tides_f1_off}{0.630}{}{1}
\resultdef{tl2/excavator_C_bases-T2-rtGT}{tides_f1_on}{0.628}{}{1}
\resultdef{tl2/excavator_C_bases-T2-rtGT}{tides_lnn}{0.361}{}{1}
\resultdef{tl2/excavator_C_bases-T2-rtGT}{tides_ratio}{0.55}{}{1}
\resultdef{tl2/excavator_C_bases-T2-rtGT}{train_minutes}{87}{}{1}
\resultdef{tl2/excavator_D_bases-T2-ctrl}{iter_ms_p50}{121}{}{1}
\resultdef{tl2/excavator_D_bases-T2-ctrl}{iter_ms_p95}{165}{}{1}
\resultdef{tl2/excavator_D_bases-T2-ctrl}{lpips}{0.119}{}{1}
\resultdef{tl2/excavator_D_bases-T2-ctrl}{mask_lpips}{0.172}{}{1}
\resultdef{tl2/excavator_D_bases-T2-ctrl}{mask_psnr}{23.95}{}{1}
\resultdef{tl2/excavator_D_bases-T2-ctrl}{mask_ssim}{0.754}{}{1}
\resultdef{tl2/excavator_D_bases-T2-ctrl}{mid_lpips}{0.144}{}{1}
\resultdef{tl2/excavator_D_bases-T2-ctrl}{mid_mask_lpips}{0.200}{}{1}
\resultdef{tl2/excavator_D_bases-T2-ctrl}{mid_mask_psnr}{22.75}{}{1}
\resultdef{tl2/excavator_D_bases-T2-ctrl}{mid_mask_ssim}{0.731}{}{1}
\resultdef{tl2/excavator_D_bases-T2-ctrl}{mid_psnr}{27.49}{}{1}
\resultdef{tl2/excavator_D_bases-T2-ctrl}{mid_ssim}{0.885}{}{1}
\resultdef{tl2/excavator_D_bases-T2-ctrl}{n_dynamic}{27966}{}{1}
\resultdef{tl2/excavator_D_bases-T2-ctrl}{n_static}{73938}{}{1}
\resultdef{tl2/excavator_D_bases-T2-ctrl}{psnr}{28.71}{}{1}
\resultdef{tl2/excavator_D_bases-T2-ctrl}{ssim}{0.895}{}{1}
\resultdef{tl2/excavator_D_bases-T2-ctrl}{tides_auc_g2s}{0.550}{}{1}
\resultdef{tl2/excavator_D_bases-T2-ctrl}{tides_auc_s2g}{0.861}{}{1}
\resultdef{tl2/excavator_D_bases-T2-ctrl}{tides_f1}{0.581}{}{1}
\resultdef{tl2/excavator_D_bases-T2-ctrl}{tides_f1_off}{0.580}{}{1}
\resultdef{tl2/excavator_D_bases-T2-ctrl}{tides_f1_on}{0.582}{}{1}
\resultdef{tl2/excavator_D_bases-T2-ctrl}{tides_lnn}{0.384}{}{1}
\resultdef{tl2/excavator_D_bases-T2-ctrl}{tides_ratio}{0.44}{}{1}
\resultdef{tl2/excavator_D_bases-T2-ctrl}{train_minutes}{56}{}{1}
\resultdef{tl2/excavator_D_bases-T2-rt}{iter_ms_p50}{82}{}{1}
\resultdef{tl2/excavator_D_bases-T2-rt}{iter_ms_p95}{119}{}{1}
\resultdef{tl2/excavator_D_bases-T2-rt}{lpips}{0.127}{}{1}
\resultdef{tl2/excavator_D_bases-T2-rt}{mask_lpips}{0.181}{}{1}
\resultdef{tl2/excavator_D_bases-T2-rt}{mask_psnr}{23.63}{}{1}
\resultdef{tl2/excavator_D_bases-T2-rt}{mask_ssim}{0.749}{}{1}
\resultdef{tl2/excavator_D_bases-T2-rt}{mid_lpips}{0.150}{}{1}
\resultdef{tl2/excavator_D_bases-T2-rt}{mid_mask_lpips}{0.209}{}{1}
\resultdef{tl2/excavator_D_bases-T2-rt}{mid_mask_psnr}{22.36}{}{1}
\resultdef{tl2/excavator_D_bases-T2-rt}{mid_mask_ssim}{0.724}{}{1}
\resultdef{tl2/excavator_D_bases-T2-rt}{mid_psnr}{27.32}{}{1}
\resultdef{tl2/excavator_D_bases-T2-rt}{mid_ssim}{0.882}{}{1}
\resultdef{tl2/excavator_D_bases-T2-rt}{n_dynamic}{24123}{}{1}
\resultdef{tl2/excavator_D_bases-T2-rt}{n_static}{83335}{}{1}
\resultdef{tl2/excavator_D_bases-T2-rt}{psnr}{28.48}{}{1}
\resultdef{tl2/excavator_D_bases-T2-rt}{ssim}{0.893}{}{1}
\resultdef{tl2/excavator_D_bases-T2-rt}{tides_auc_g2s}{0.562}{}{1}
\resultdef{tl2/excavator_D_bases-T2-rt}{tides_auc_s2g}{0.846}{}{1}
\resultdef{tl2/excavator_D_bases-T2-rt}{tides_f1}{0.581}{}{1}
\resultdef{tl2/excavator_D_bases-T2-rt}{tides_f1_off}{0.576}{}{1}
\resultdef{tl2/excavator_D_bases-T2-rt}{tides_f1_on}{0.585}{}{1}
\resultdef{tl2/excavator_D_bases-T2-rt}{tides_lnn}{0.386}{}{1}
\resultdef{tl2/excavator_D_bases-T2-rt}{tides_ratio}{0.47}{}{1}
\resultdef{tl2/excavator_D_bases-T2-rt}{train_minutes}{39}{}{1}
\resultdef{tl2/excavator_D_bases-T2-rtA}{iter_ms_p50}{89}{}{1}
\resultdef{tl2/excavator_D_bases-T2-rtA}{iter_ms_p95}{149}{}{1}
\resultdef{tl2/excavator_D_bases-T2-rtA}{lpips}{0.113}{}{1}
\resultdef{tl2/excavator_D_bases-T2-rtA}{mask_lpips}{0.164}{}{1}
\resultdef{tl2/excavator_D_bases-T2-rtA}{mask_psnr}{23.83}{}{1}
\resultdef{tl2/excavator_D_bases-T2-rtA}{mask_ssim}{0.752}{}{1}
\resultdef{tl2/excavator_D_bases-T2-rtA}{mid_lpips}{0.133}{}{1}
\resultdef{tl2/excavator_D_bases-T2-rtA}{mid_mask_lpips}{0.194}{}{1}
\resultdef{tl2/excavator_D_bases-T2-rtA}{mid_mask_psnr}{22.45}{}{1}
\resultdef{tl2/excavator_D_bases-T2-rtA}{mid_mask_ssim}{0.727}{}{1}
\resultdef{tl2/excavator_D_bases-T2-rtA}{mid_psnr}{27.50}{}{1}
\resultdef{tl2/excavator_D_bases-T2-rtA}{mid_ssim}{0.886}{}{1}
\resultdef{tl2/excavator_D_bases-T2-rtA}{n_dynamic}{20917}{}{1}
\resultdef{tl2/excavator_D_bases-T2-rtA}{n_static}{67966}{}{1}
\resultdef{tl2/excavator_D_bases-T2-rtA}{psnr}{28.78}{}{1}
\resultdef{tl2/excavator_D_bases-T2-rtA}{ssim}{0.896}{}{1}
\resultdef{tl2/excavator_D_bases-T2-rtA}{tides_auc_g2s}{0.572}{}{1}
\resultdef{tl2/excavator_D_bases-T2-rtA}{tides_auc_s2g}{0.840}{}{1}
\resultdef{tl2/excavator_D_bases-T2-rtA}{tides_f1}{0.587}{}{1}
\resultdef{tl2/excavator_D_bases-T2-rtA}{tides_f1_off}{0.586}{}{1}
\resultdef{tl2/excavator_D_bases-T2-rtA}{tides_f1_on}{0.588}{}{1}
\resultdef{tl2/excavator_D_bases-T2-rtA}{tides_lnn}{0.385}{}{1}
\resultdef{tl2/excavator_D_bases-T2-rtA}{tides_ratio}{0.49}{}{1}
\resultdef{tl2/excavator_D_bases-T2-rtA}{train_minutes}{46}{}{1}
\resultdef{tl2/excavator_D_bases-T2-rtG}{iter_ms_p50}{127}{}{1}
\resultdef{tl2/excavator_D_bases-T2-rtG}{iter_ms_p95}{177}{}{1}
\resultdef{tl2/excavator_D_bases-T2-rtG}{lpips}{0.124}{}{1}
\resultdef{tl2/excavator_D_bases-T2-rtG}{mask_lpips}{0.177}{}{1}
\resultdef{tl2/excavator_D_bases-T2-rtG}{mask_psnr}{23.52}{}{1}
\resultdef{tl2/excavator_D_bases-T2-rtG}{mask_ssim}{0.750}{}{1}
\resultdef{tl2/excavator_D_bases-T2-rtG}{mid_lpips}{0.144}{}{1}
\resultdef{tl2/excavator_D_bases-T2-rtG}{mid_mask_lpips}{0.200}{}{1}
\resultdef{tl2/excavator_D_bases-T2-rtG}{mid_mask_psnr}{22.58}{}{1}
\resultdef{tl2/excavator_D_bases-T2-rtG}{mid_mask_ssim}{0.731}{}{1}
\resultdef{tl2/excavator_D_bases-T2-rtG}{mid_psnr}{27.24}{}{1}
\resultdef{tl2/excavator_D_bases-T2-rtG}{mid_ssim}{0.886}{}{1}
\resultdef{tl2/excavator_D_bases-T2-rtG}{n_dynamic}{28027}{}{1}
\resultdef{tl2/excavator_D_bases-T2-rtG}{n_static}{88700}{}{1}
\resultdef{tl2/excavator_D_bases-T2-rtG}{psnr}{28.28}{}{1}
\resultdef{tl2/excavator_D_bases-T2-rtG}{ssim}{0.896}{}{1}
\resultdef{tl2/excavator_D_bases-T2-rtG}{tides_auc_g2s}{0.556}{}{1}
\resultdef{tl2/excavator_D_bases-T2-rtG}{tides_auc_s2g}{0.839}{}{1}
\resultdef{tl2/excavator_D_bases-T2-rtG}{tides_f1}{0.574}{}{1}
\resultdef{tl2/excavator_D_bases-T2-rtG}{tides_f1_off}{0.572}{}{1}
\resultdef{tl2/excavator_D_bases-T2-rtG}{tides_f1_on}{0.577}{}{1}
\resultdef{tl2/excavator_D_bases-T2-rtG}{tides_lnn}{0.392}{}{1}
\resultdef{tl2/excavator_D_bases-T2-rtG}{tides_ratio}{0.48}{}{1}
\resultdef{tl2/excavator_D_bases-T2-rtG}{train_minutes}{59}{}{1}
\resultdef{tl2/excavator_D_bases-T2-rtGA}{iter_ms_p50}{189}{}{1}
\resultdef{tl2/excavator_D_bases-T2-rtGA}{iter_ms_p95}{249}{}{1}
\resultdef{tl2/excavator_D_bases-T2-rtGA}{lpips}{0.119}{}{1}
\resultdef{tl2/excavator_D_bases-T2-rtGA}{mask_lpips}{0.169}{}{1}
\resultdef{tl2/excavator_D_bases-T2-rtGA}{mask_psnr}{23.63}{}{1}
\resultdef{tl2/excavator_D_bases-T2-rtGA}{mask_ssim}{0.752}{}{1}
\resultdef{tl2/excavator_D_bases-T2-rtGA}{mid_lpips}{0.144}{}{1}
\resultdef{tl2/excavator_D_bases-T2-rtGA}{mid_mask_lpips}{0.198}{}{1}
\resultdef{tl2/excavator_D_bases-T2-rtGA}{mid_mask_psnr}{22.57}{}{1}
\resultdef{tl2/excavator_D_bases-T2-rtGA}{mid_mask_ssim}{0.730}{}{1}
\resultdef{tl2/excavator_D_bases-T2-rtGA}{mid_psnr}{27.38}{}{1}
\resultdef{tl2/excavator_D_bases-T2-rtGA}{mid_ssim}{0.884}{}{1}
\resultdef{tl2/excavator_D_bases-T2-rtGA}{n_dynamic}{19438}{}{1}
\resultdef{tl2/excavator_D_bases-T2-rtGA}{n_static}{71889}{}{1}
\resultdef{tl2/excavator_D_bases-T2-rtGA}{psnr}{28.57}{}{1}
\resultdef{tl2/excavator_D_bases-T2-rtGA}{ssim}{0.895}{}{1}
\resultdef{tl2/excavator_D_bases-T2-rtGA}{tides_auc_g2s}{0.571}{}{1}
\resultdef{tl2/excavator_D_bases-T2-rtGA}{tides_auc_s2g}{0.818}{}{1}
\resultdef{tl2/excavator_D_bases-T2-rtGA}{tides_f1}{0.578}{}{1}
\resultdef{tl2/excavator_D_bases-T2-rtGA}{tides_f1_off}{0.573}{}{1}
\resultdef{tl2/excavator_D_bases-T2-rtGA}{tides_f1_on}{0.582}{}{1}
\resultdef{tl2/excavator_D_bases-T2-rtGA}{tides_lnn}{0.399}{}{1}
\resultdef{tl2/excavator_D_bases-T2-rtGA}{tides_ratio}{0.51}{}{1}
\resultdef{tl2/excavator_D_bases-T2-rtGA}{train_minutes}{84}{}{1}
\resultdef{tl2/excavator_D_bases-T2-rtGR}{iter_ms_p50}{146}{}{1}
\resultdef{tl2/excavator_D_bases-T2-rtGR}{iter_ms_p95}{199}{}{1}
\resultdef{tl2/excavator_D_bases-T2-rtGR}{lpips}{0.131}{}{1}
\resultdef{tl2/excavator_D_bases-T2-rtGR}{mask_lpips}{0.183}{}{1}
\resultdef{tl2/excavator_D_bases-T2-rtGR}{mask_psnr}{23.73}{}{1}
\resultdef{tl2/excavator_D_bases-T2-rtGR}{mask_ssim}{0.750}{}{1}
\resultdef{tl2/excavator_D_bases-T2-rtGR}{mid_lpips}{0.155}{}{1}
\resultdef{tl2/excavator_D_bases-T2-rtGR}{mid_mask_lpips}{0.213}{}{1}
\resultdef{tl2/excavator_D_bases-T2-rtGR}{mid_mask_psnr}{22.52}{}{1}
\resultdef{tl2/excavator_D_bases-T2-rtGR}{mid_mask_ssim}{0.727}{}{1}
\resultdef{tl2/excavator_D_bases-T2-rtGR}{mid_psnr}{27.17}{}{1}
\resultdef{tl2/excavator_D_bases-T2-rtGR}{mid_ssim}{0.882}{}{1}
\resultdef{tl2/excavator_D_bases-T2-rtGR}{n_dynamic}{25077}{}{1}
\resultdef{tl2/excavator_D_bases-T2-rtGR}{n_static}{74007}{}{1}
\resultdef{tl2/excavator_D_bases-T2-rtGR}{psnr}{28.41}{}{1}
\resultdef{tl2/excavator_D_bases-T2-rtGR}{ssim}{0.892}{}{1}
\resultdef{tl2/excavator_D_bases-T2-rtGR}{tides_auc_g2s}{0.564}{}{1}
\resultdef{tl2/excavator_D_bases-T2-rtGR}{tides_auc_s2g}{0.855}{}{1}
\resultdef{tl2/excavator_D_bases-T2-rtGR}{tides_f1}{0.591}{}{1}
\resultdef{tl2/excavator_D_bases-T2-rtGR}{tides_f1_off}{0.588}{}{1}
\resultdef{tl2/excavator_D_bases-T2-rtGR}{tides_f1_on}{0.595}{}{1}
\resultdef{tl2/excavator_D_bases-T2-rtGR}{tides_lnn}{0.379}{}{1}
\resultdef{tl2/excavator_D_bases-T2-rtGR}{tides_ratio}{0.46}{}{1}
\resultdef{tl2/excavator_D_bases-T2-rtGR}{train_minutes}{66}{}{1}
\resultdef{tl2/excavator_D_bases-T2-rtGS}{iter_ms_p50}{81}{}{1}
\resultdef{tl2/excavator_D_bases-T2-rtGS}{iter_ms_p95}{118}{}{1}
\resultdef{tl2/excavator_D_bases-T2-rtGS}{lpips}{0.118}{}{1}
\resultdef{tl2/excavator_D_bases-T2-rtGS}{mask_lpips}{0.174}{}{1}
\resultdef{tl2/excavator_D_bases-T2-rtGS}{mask_psnr}{23.64}{}{1}
\resultdef{tl2/excavator_D_bases-T2-rtGS}{mask_ssim}{0.749}{}{1}
\resultdef{tl2/excavator_D_bases-T2-rtGS}{mid_lpips}{0.138}{}{1}
\resultdef{tl2/excavator_D_bases-T2-rtGS}{mid_mask_lpips}{0.200}{}{1}
\resultdef{tl2/excavator_D_bases-T2-rtGS}{mid_mask_psnr}{22.50}{}{1}
\resultdef{tl2/excavator_D_bases-T2-rtGS}{mid_mask_ssim}{0.726}{}{1}
\resultdef{tl2/excavator_D_bases-T2-rtGS}{mid_psnr}{27.51}{}{1}
\resultdef{tl2/excavator_D_bases-T2-rtGS}{mid_ssim}{0.886}{}{1}
\resultdef{tl2/excavator_D_bases-T2-rtGS}{n_dynamic}{19738}{}{1}
\resultdef{tl2/excavator_D_bases-T2-rtGS}{n_static}{67018}{}{1}
\resultdef{tl2/excavator_D_bases-T2-rtGS}{psnr}{28.57}{}{1}
\resultdef{tl2/excavator_D_bases-T2-rtGS}{ssim}{0.896}{}{1}
\resultdef{tl2/excavator_D_bases-T2-rtGS}{tides_auc_g2s}{0.565}{}{1}
\resultdef{tl2/excavator_D_bases-T2-rtGS}{tides_auc_s2g}{0.858}{}{1}
\resultdef{tl2/excavator_D_bases-T2-rtGS}{tides_f1}{0.591}{}{1}
\resultdef{tl2/excavator_D_bases-T2-rtGS}{tides_f1_off}{0.588}{}{1}
\resultdef{tl2/excavator_D_bases-T2-rtGS}{tides_f1_on}{0.594}{}{1}
\resultdef{tl2/excavator_D_bases-T2-rtGS}{tides_lnn}{0.378}{}{1}
\resultdef{tl2/excavator_D_bases-T2-rtGS}{tides_ratio}{0.46}{}{1}
\resultdef{tl2/excavator_D_bases-T2-rtGS}{train_minutes}{38}{}{1}
\resultdef{tl2/excavator_D_bases-T2-rtGT}{iter_ms_p50}{108}{}{1}
\resultdef{tl2/excavator_D_bases-T2-rtGT}{iter_ms_p95}{146}{}{1}
\resultdef{tl2/excavator_D_bases-T2-rtGT}{lpips}{0.112}{}{1}
\resultdef{tl2/excavator_D_bases-T2-rtGT}{mask_lpips}{0.162}{}{1}
\resultdef{tl2/excavator_D_bases-T2-rtGT}{mask_psnr}{23.72}{}{1}
\resultdef{tl2/excavator_D_bases-T2-rtGT}{mask_ssim}{0.753}{}{1}
\resultdef{tl2/excavator_D_bases-T2-rtGT}{mid_lpips}{0.135}{}{1}
\resultdef{tl2/excavator_D_bases-T2-rtGT}{mid_mask_lpips}{0.193}{}{1}
\resultdef{tl2/excavator_D_bases-T2-rtGT}{mid_mask_psnr}{22.33}{}{1}
\resultdef{tl2/excavator_D_bases-T2-rtGT}{mid_mask_ssim}{0.729}{}{1}
\resultdef{tl2/excavator_D_bases-T2-rtGT}{mid_psnr}{27.43}{}{1}
\resultdef{tl2/excavator_D_bases-T2-rtGT}{mid_ssim}{0.887}{}{1}
\resultdef{tl2/excavator_D_bases-T2-rtGT}{n_dynamic}{20154}{}{1}
\resultdef{tl2/excavator_D_bases-T2-rtGT}{n_static}{65770}{}{1}
\resultdef{tl2/excavator_D_bases-T2-rtGT}{psnr}{28.77}{}{1}
\resultdef{tl2/excavator_D_bases-T2-rtGT}{ssim}{0.898}{}{1}
\resultdef{tl2/excavator_D_bases-T2-rtGT}{tides_auc_g2s}{0.570}{}{1}
\resultdef{tl2/excavator_D_bases-T2-rtGT}{tides_auc_s2g}{0.831}{}{1}
\resultdef{tl2/excavator_D_bases-T2-rtGT}{tides_f1}{0.581}{}{1}
\resultdef{tl2/excavator_D_bases-T2-rtGT}{tides_f1_off}{0.579}{}{1}
\resultdef{tl2/excavator_D_bases-T2-rtGT}{tides_f1_on}{0.583}{}{1}
\resultdef{tl2/excavator_D_bases-T2-rtGT}{tides_lnn}{0.393}{}{1}
\resultdef{tl2/excavator_D_bases-T2-rtGT}{tides_ratio}{0.49}{}{1}
\resultdef{tl2/excavator_D_bases-T2-rtGT}{train_minutes}{49}{}{1}
\resultdef{tl2/excavator_D_bases-T2-rtL}{iter_ms_p50}{81}{}{1}
\resultdef{tl2/excavator_D_bases-T2-rtL}{iter_ms_p95}{119}{}{1}
\resultdef{tl2/excavator_D_bases-T2-rtL}{lpips}{0.119}{}{1}
\resultdef{tl2/excavator_D_bases-T2-rtL}{mask_lpips}{0.173}{}{1}
\resultdef{tl2/excavator_D_bases-T2-rtL}{mask_psnr}{23.74}{}{1}
\resultdef{tl2/excavator_D_bases-T2-rtL}{mask_ssim}{0.752}{}{1}
\resultdef{tl2/excavator_D_bases-T2-rtL}{mid_lpips}{0.144}{}{1}
\resultdef{tl2/excavator_D_bases-T2-rtL}{mid_mask_lpips}{0.206}{}{1}
\resultdef{tl2/excavator_D_bases-T2-rtL}{mid_mask_psnr}{22.33}{}{1}
\resultdef{tl2/excavator_D_bases-T2-rtL}{mid_mask_ssim}{0.725}{}{1}
\resultdef{tl2/excavator_D_bases-T2-rtL}{mid_psnr}{27.33}{}{1}
\resultdef{tl2/excavator_D_bases-T2-rtL}{mid_ssim}{0.884}{}{1}
\resultdef{tl2/excavator_D_bases-T2-rtL}{n_dynamic}{22765}{}{1}
\resultdef{tl2/excavator_D_bases-T2-rtL}{n_static}{71780}{}{1}
\resultdef{tl2/excavator_D_bases-T2-rtL}{psnr}{28.67}{}{1}
\resultdef{tl2/excavator_D_bases-T2-rtL}{ssim}{0.896}{}{1}
\resultdef{tl2/excavator_D_bases-T2-rtL}{tides_auc_g2s}{0.560}{}{1}
\resultdef{tl2/excavator_D_bases-T2-rtL}{tides_auc_s2g}{0.854}{}{1}
\resultdef{tl2/excavator_D_bases-T2-rtL}{tides_f1}{0.585}{}{1}
\resultdef{tl2/excavator_D_bases-T2-rtL}{tides_f1_off}{0.583}{}{1}
\resultdef{tl2/excavator_D_bases-T2-rtL}{tides_f1_on}{0.587}{}{1}
\resultdef{tl2/excavator_D_bases-T2-rtL}{tides_lnn}{0.383}{}{1}
\resultdef{tl2/excavator_D_bases-T2-rtL}{tides_ratio}{0.46}{}{1}
\resultdef{tl2/excavator_D_bases-T2-rtL}{train_minutes}{39}{}{1}
\resultdef{twarp/sunflower_D_twarp_ctl}{iter_ms_p50}{416}{}{1}
\resultdef{twarp/sunflower_D_twarp_ctl}{iter_ms_p95}{591}{}{1}
\resultdef{twarp/sunflower_D_twarp_ctl}{lpips}{0.097}{}{1}
\resultdef{twarp/sunflower_D_twarp_ctl}{mask_lpips}{0.190}{}{1}
\resultdef{twarp/sunflower_D_twarp_ctl}{mask_psnr}{20.02}{}{1}
\resultdef{twarp/sunflower_D_twarp_ctl}{mask_ssim}{0.681}{}{1}
\resultdef{twarp/sunflower_D_twarp_ctl}{mid_lpips}{0.107}{}{1}
\resultdef{twarp/sunflower_D_twarp_ctl}{mid_mask_lpips}{0.211}{}{1}
\resultdef{twarp/sunflower_D_twarp_ctl}{mid_mask_psnr}{19.62}{}{1}
\resultdef{twarp/sunflower_D_twarp_ctl}{mid_mask_ssim}{0.676}{}{1}
\resultdef{twarp/sunflower_D_twarp_ctl}{mid_psnr}{26.69}{}{1}
\resultdef{twarp/sunflower_D_twarp_ctl}{mid_ssim}{0.864}{}{1}
\resultdef{twarp/sunflower_D_twarp_ctl}{n_dynamic}{5862}{}{1}
\resultdef{twarp/sunflower_D_twarp_ctl}{n_static}{153240}{}{1}
\resultdef{twarp/sunflower_D_twarp_ctl}{psnr}{27.03}{}{1}
\resultdef{twarp/sunflower_D_twarp_ctl}{sensor_c_neg}{0.108}{}{1}
\resultdef{twarp/sunflower_D_twarp_ctl}{sensor_c_pos}{0.107}{}{1}
\resultdef{twarp/sunflower_D_twarp_ctl}{sensor_warp_max_dev}{0.275}{}{1}
\resultdef{twarp/sunflower_D_twarp_ctl}{ssim}{0.868}{}{1}
\resultdef{twarp/sunflower_D_twarp_ctl}{train_minutes}{187}{}{1}
\resultdef{twarp/sunflower_D_twarp_w10}{iter_ms_p50}{447}{}{1}
\resultdef{twarp/sunflower_D_twarp_w10}{iter_ms_p95}{671}{}{1}
\resultdef{twarp/sunflower_D_twarp_w10}{lpips}{0.097}{}{1}
\resultdef{twarp/sunflower_D_twarp_w10}{mask_lpips}{0.187}{}{1}
\resultdef{twarp/sunflower_D_twarp_w10}{mask_psnr}{20.10}{}{1}
\resultdef{twarp/sunflower_D_twarp_w10}{mask_ssim}{0.686}{}{1}
\resultdef{twarp/sunflower_D_twarp_w10}{mid_lpips}{0.110}{}{1}
\resultdef{twarp/sunflower_D_twarp_w10}{mid_mask_lpips}{0.207}{}{1}
\resultdef{twarp/sunflower_D_twarp_w10}{mid_mask_psnr}{19.74}{}{1}
\resultdef{twarp/sunflower_D_twarp_w10}{mid_mask_ssim}{0.680}{}{1}
\resultdef{twarp/sunflower_D_twarp_w10}{mid_psnr}{26.65}{}{1}
\resultdef{twarp/sunflower_D_twarp_w10}{mid_ssim}{0.864}{}{1}
\resultdef{twarp/sunflower_D_twarp_w10}{n_dynamic}{10671}{}{1}
\resultdef{twarp/sunflower_D_twarp_w10}{n_static}{141773}{}{1}
\resultdef{twarp/sunflower_D_twarp_w10}{psnr}{27.09}{}{1}
\resultdef{twarp/sunflower_D_twarp_w10}{sensor_c_neg}{0.108}{}{1}
\resultdef{twarp/sunflower_D_twarp_w10}{sensor_c_pos}{0.107}{}{1}
\resultdef{twarp/sunflower_D_twarp_w10}{sensor_warp_max_dev}{0.275}{}{1}
\resultdef{twarp/sunflower_D_twarp_w10}{ssim}{0.869}{}{1}
\resultdef{twarp/sunflower_D_twarp_w10}{train_minutes}{203}{}{1}
\resultdef{unify/bird_C_bases-U-lsmokeA}{iter_ms_p50}{42}{}{1}
\resultdef{unify/bird_C_bases-U-lsmokeA}{iter_ms_p95}{96}{}{1}
\resultdef{unify/bird_C_bases-U-lsmokeA}{lpips}{0.127}{}{1}
\resultdef{unify/bird_C_bases-U-lsmokeA}{mask_lpips}{0.303}{}{1}
\resultdef{unify/bird_C_bases-U-lsmokeA}{mask_psnr}{21.81}{}{1}
\resultdef{unify/bird_C_bases-U-lsmokeA}{mask_ssim}{0.720}{}{1}
\resultdef{unify/bird_C_bases-U-lsmokeA}{mid_lpips}{0.135}{}{1}
\resultdef{unify/bird_C_bases-U-lsmokeA}{mid_mask_lpips}{0.325}{}{1}
\resultdef{unify/bird_C_bases-U-lsmokeA}{mid_mask_psnr}{20.52}{}{1}
\resultdef{unify/bird_C_bases-U-lsmokeA}{mid_mask_ssim}{0.705}{}{1}
\resultdef{unify/bird_C_bases-U-lsmokeA}{mid_psnr}{27.08}{}{1}
\resultdef{unify/bird_C_bases-U-lsmokeA}{mid_ssim}{0.876}{}{1}
\resultdef{unify/bird_C_bases-U-lsmokeA}{n_dynamic}{25888}{}{1}
\resultdef{unify/bird_C_bases-U-lsmokeA}{n_static}{23243}{}{1}
\resultdef{unify/bird_C_bases-U-lsmokeA}{psnr}{28.16}{}{1}
\resultdef{unify/bird_C_bases-U-lsmokeA}{ssim}{0.879}{}{1}
\resultdef{unify/bird_C_bases-U-lsmokeA}{train_minutes}{3}{}{1}
\resultdef{unify/bird_C_bases-U-lsmokeA2}{iter_ms_p50}{53}{}{1}
\resultdef{unify/bird_C_bases-U-lsmokeA2}{iter_ms_p95}{243}{}{1}
\resultdef{unify/bird_C_bases-U-lsmokeA2}{lpips}{0.098}{}{1}
\resultdef{unify/bird_C_bases-U-lsmokeA2}{mask_lpips}{0.242}{}{1}
\resultdef{unify/bird_C_bases-U-lsmokeA2}{mask_psnr}{23.53}{}{1}
\resultdef{unify/bird_C_bases-U-lsmokeA2}{mask_ssim}{0.738}{}{1}
\resultdef{unify/bird_C_bases-U-lsmokeA2}{mid_lpips}{0.105}{}{1}
\resultdef{unify/bird_C_bases-U-lsmokeA2}{mid_mask_lpips}{0.266}{}{1}
\resultdef{unify/bird_C_bases-U-lsmokeA2}{mid_mask_psnr}{22.47}{}{1}
\resultdef{unify/bird_C_bases-U-lsmokeA2}{mid_mask_ssim}{0.724}{}{1}
\resultdef{unify/bird_C_bases-U-lsmokeA2}{mid_psnr}{29.69}{}{1}
\resultdef{unify/bird_C_bases-U-lsmokeA2}{mid_ssim}{0.890}{}{1}
\resultdef{unify/bird_C_bases-U-lsmokeA2}{n_dynamic}{28585}{}{1}
\resultdef{unify/bird_C_bases-U-lsmokeA2}{n_static}{47690}{}{1}
\resultdef{unify/bird_C_bases-U-lsmokeA2}{psnr}{30.49}{}{1}
\resultdef{unify/bird_C_bases-U-lsmokeA2}{ssim}{0.892}{}{1}
\resultdef{unify/bird_C_bases-U-lsmokeA2}{train_minutes}{8}{}{1}
\resultdef{unify/bird_C_bases-U-lsmokeB}{iter_ms_p50}{49}{}{1}
\resultdef{unify/bird_C_bases-U-lsmokeB}{iter_ms_p95}{153}{}{1}
\resultdef{unify/bird_C_bases-U-lsmokeB}{lpips}{0.110}{}{1}
\resultdef{unify/bird_C_bases-U-lsmokeB}{mask_lpips}{0.262}{}{1}
\resultdef{unify/bird_C_bases-U-lsmokeB}{mask_psnr}{22.76}{}{1}
\resultdef{unify/bird_C_bases-U-lsmokeB}{mask_ssim}{0.734}{}{1}
\resultdef{unify/bird_C_bases-U-lsmokeB}{mid_lpips}{0.119}{}{1}
\resultdef{unify/bird_C_bases-U-lsmokeB}{mid_mask_lpips}{0.287}{}{1}
\resultdef{unify/bird_C_bases-U-lsmokeB}{mid_mask_psnr}{21.63}{}{1}
\resultdef{unify/bird_C_bases-U-lsmokeB}{mid_mask_ssim}{0.720}{}{1}
\resultdef{unify/bird_C_bases-U-lsmokeB}{mid_psnr}{28.50}{}{1}
\resultdef{unify/bird_C_bases-U-lsmokeB}{mid_ssim}{0.882}{}{1}
\resultdef{unify/bird_C_bases-U-lsmokeB}{n_dynamic}{91973}{}{1}
\resultdef{unify/bird_C_bases-U-lsmokeB}{n_static}{45416}{}{1}
\resultdef{unify/bird_C_bases-U-lsmokeB}{psnr}{29.37}{}{1}
\resultdef{unify/bird_C_bases-U-lsmokeB}{ssim}{0.884}{}{1}
\resultdef{unify/bird_C_bases-U-lsmokeB}{train_minutes}{6}{}{1}
\resultdef{vfi/L_bird_C_bases-F10-fin-vficbmnet_large_bsergb}{iter_ms_p50}{99}{}{1}
\resultdef{vfi/L_bird_C_bases-F10-fin-vficbmnet_large_bsergb}{iter_ms_p95}{456}{}{1}
\resultdef{vfi/L_bird_C_bases-F10-fin-vficbmnet_large_bsergb}{lpips}{0.069}{}{1}
\resultdef{vfi/L_bird_C_bases-F10-fin-vficbmnet_large_bsergb}{mask_lpips}{0.141}{}{1}
\resultdef{vfi/L_bird_C_bases-F10-fin-vficbmnet_large_bsergb}{mask_psnr}{27.50}{}{1}
\resultdef{vfi/L_bird_C_bases-F10-fin-vficbmnet_large_bsergb}{mask_ssim}{0.790}{}{1}
\resultdef{vfi/L_bird_C_bases-F10-fin-vficbmnet_large_bsergb}{mid_lpips}{0.070}{}{1}
\resultdef{vfi/L_bird_C_bases-F10-fin-vficbmnet_large_bsergb}{mid_mask_lpips}{0.147}{}{1}
\resultdef{vfi/L_bird_C_bases-F10-fin-vficbmnet_large_bsergb}{mid_mask_psnr}{26.49}{}{1}
\resultdef{vfi/L_bird_C_bases-F10-fin-vficbmnet_large_bsergb}{mid_mask_ssim}{0.778}{}{1}
\resultdef{vfi/L_bird_C_bases-F10-fin-vficbmnet_large_bsergb}{mid_psnr}{32.31}{}{1}
\resultdef{vfi/L_bird_C_bases-F10-fin-vficbmnet_large_bsergb}{mid_ssim}{0.895}{}{1}
\resultdef{vfi/L_bird_C_bases-F10-fin-vficbmnet_large_bsergb}{n_dynamic}{33638}{}{1}
\resultdef{vfi/L_bird_C_bases-F10-fin-vficbmnet_large_bsergb}{n_static}{33423}{}{1}
\resultdef{vfi/L_bird_C_bases-F10-fin-vficbmnet_large_bsergb}{psnr}{32.93}{}{1}
\resultdef{vfi/L_bird_C_bases-F10-fin-vficbmnet_large_bsergb}{ssim}{0.898}{}{1}
\resultdef{vfi/L_bird_C_bases-F10-fin-vficbmnet_large_bsergb}{train_minutes}{78}{}{1}
\resultdef{vfi/L_bird_C_bases-F10-fin-vfitimelens}{iter_ms_p50}{110}{}{1}
\resultdef{vfi/L_bird_C_bases-F10-fin-vfitimelens}{iter_ms_p95}{342}{}{1}
\resultdef{vfi/L_bird_C_bases-F10-fin-vfitimelens}{lpips}{0.067}{}{1}
\resultdef{vfi/L_bird_C_bases-F10-fin-vfitimelens}{mask_lpips}{0.141}{}{1}
\resultdef{vfi/L_bird_C_bases-F10-fin-vfitimelens}{mask_psnr}{26.99}{}{1}
\resultdef{vfi/L_bird_C_bases-F10-fin-vfitimelens}{mask_ssim}{0.788}{}{1}
\resultdef{vfi/L_bird_C_bases-F10-fin-vfitimelens}{mid_lpips}{0.069}{}{1}
\resultdef{vfi/L_bird_C_bases-F10-fin-vfitimelens}{mid_mask_lpips}{0.149}{}{1}
\resultdef{vfi/L_bird_C_bases-F10-fin-vfitimelens}{mid_mask_psnr}{26.00}{}{1}
\resultdef{vfi/L_bird_C_bases-F10-fin-vfitimelens}{mid_mask_ssim}{0.778}{}{1}
\resultdef{vfi/L_bird_C_bases-F10-fin-vfitimelens}{mid_psnr}{31.95}{}{1}
\resultdef{vfi/L_bird_C_bases-F10-fin-vfitimelens}{mid_ssim}{0.894}{}{1}
\resultdef{vfi/L_bird_C_bases-F10-fin-vfitimelens}{n_dynamic}{36592}{}{1}
\resultdef{vfi/L_bird_C_bases-F10-fin-vfitimelens}{n_static}{35712}{}{1}
\resultdef{vfi/L_bird_C_bases-F10-fin-vfitimelens}{psnr}{32.62}{}{1}
\resultdef{vfi/L_bird_C_bases-F10-fin-vfitimelens}{ssim}{0.897}{}{1}
\resultdef{vfi/L_bird_C_bases-F10-fin-vfitimelens}{train_minutes}{67}{}{1}
\resultdef{vfi/bird_A_bases-F10-fin}{lpips}{0.052}{}{1}
\resultdef{vfi/bird_A_bases-F10-fin}{mask_lpips}{0.114}{}{1}
\resultdef{vfi/bird_A_bases-F10-fin}{mask_psnr}{29.07}{}{1}
\resultdef{vfi/bird_A_bases-F10-fin}{mask_ssim}{0.812}{}{1}
\resultdef{vfi/bird_A_bases-F10-fin}{mid_mask_psnr}{29.31}{}{1}
\resultdef{vfi/bird_A_bases-F10-fin}{mid_psnr}{35.01}{}{1}
\resultdef{vfi/bird_A_bases-F10-fin}{psnr}{34.84}{}{1}
\resultdef{vfi/bird_A_bases-F10-fin}{ssim}{0.911}{}{1}
\resultdef{vfi/bird_C_bases-F10-fin-vficbmnet_large_bsergb}{lpips}{0.067}{0.000}{2}
\resultdef{vfi/bird_C_bases-F10-fin-vficbmnet_large_bsergb}{mask_lpips}{0.134}{0.000}{2}
\resultdef{vfi/bird_C_bases-F10-fin-vficbmnet_large_bsergb}{mask_psnr}{27.73}{0.05}{2}
\resultdef{vfi/bird_C_bases-F10-fin-vficbmnet_large_bsergb}{mask_ssim}{0.794}{0.001}{2}
\resultdef{vfi/bird_C_bases-F10-fin-vficbmnet_large_bsergb}{mid_mask_psnr}{26.74}{0.05}{2}
\resultdef{vfi/bird_C_bases-F10-fin-vficbmnet_large_bsergb}{mid_psnr}{32.42}{0.05}{2}
\resultdef{vfi/bird_C_bases-F10-fin-vficbmnet_large_bsergb}{psnr}{33.04}{0.04}{2}
\resultdef{vfi/bird_C_bases-F10-fin-vficbmnet_large_bsergb}{ssim}{0.898}{0.000}{2}
\resultdef{vfi/bird_C_bases-F10-fin-vficbmnet_large_bsergb-diagtestpose}{lpips}{0.069}{}{1}
\resultdef{vfi/bird_C_bases-F10-fin-vficbmnet_large_bsergb-diagtestpose}{mask_lpips}{0.145}{}{1}
\resultdef{vfi/bird_C_bases-F10-fin-vficbmnet_large_bsergb-diagtestpose}{mask_psnr}{28.41}{}{1}
\resultdef{vfi/bird_C_bases-F10-fin-vficbmnet_large_bsergb-diagtestpose}{mask_ssim}{0.814}{}{1}
\resultdef{vfi/bird_C_bases-F10-fin-vficbmnet_large_bsergb-diagtestpose}{mid_mask_psnr}{27.55}{}{1}
\resultdef{vfi/bird_C_bases-F10-fin-vficbmnet_large_bsergb-diagtestpose}{mid_psnr}{33.64}{}{1}
\resultdef{vfi/bird_C_bases-F10-fin-vficbmnet_large_bsergb-diagtestpose}{psnr}{34.07}{}{1}
\resultdef{vfi/bird_C_bases-F10-fin-vficbmnet_large_bsergb-diagtestpose}{ssim}{0.907}{}{1}
\resultdef{vfi/bird_C_bases-F10-fin-vfitimelens}{lpips}{0.067}{0.000}{2}
\resultdef{vfi/bird_C_bases-F10-fin-vfitimelens}{mask_lpips}{0.142}{0.000}{2}
\resultdef{vfi/bird_C_bases-F10-fin-vfitimelens}{mask_psnr}{26.93}{0.04}{2}
\resultdef{vfi/bird_C_bases-F10-fin-vfitimelens}{mask_ssim}{0.787}{0.000}{2}
\resultdef{vfi/bird_C_bases-F10-fin-vfitimelens}{mid_mask_psnr}{26.00}{0.09}{2}
\resultdef{vfi/bird_C_bases-F10-fin-vfitimelens}{mid_psnr}{31.91}{0.09}{2}
\resultdef{vfi/bird_C_bases-F10-fin-vfitimelens}{psnr}{32.56}{0.07}{2}
\resultdef{vfi/bird_C_bases-F10-fin-vfitimelens}{ssim}{0.897}{0.001}{2}
\resultdef{vfi/bird_C_bases-F10-rgb-vfitimelens}{lpips}{0.065}{}{1}
\resultdef{vfi/bird_C_bases-F10-rgb-vfitimelens}{mask_lpips}{0.140}{}{1}
\resultdef{vfi/bird_C_bases-F10-rgb-vfitimelens}{mask_psnr}{26.20}{}{1}
\resultdef{vfi/bird_C_bases-F10-rgb-vfitimelens}{mask_ssim}{0.779}{}{1}
\resultdef{vfi/bird_C_bases-F10-rgb-vfitimelens}{mid_mask_psnr}{25.26}{}{1}
\resultdef{vfi/bird_C_bases-F10-rgb-vfitimelens}{mid_psnr}{31.49}{}{1}
\resultdef{vfi/bird_C_bases-F10-rgb-vfitimelens}{psnr}{32.18}{}{1}
\resultdef{vfi/bird_C_bases-F10-rgb-vfitimelens}{ssim}{0.895}{}{1}
\resultdef{vfi/bird_C_ed3dgs30k-drop10-vficbmnet_large_bsergb}{lpips}{0.094}{0.000}{2}
\resultdef{vfi/bird_C_ed3dgs30k-drop10-vficbmnet_large_bsergb}{mask_lpips}{0.237}{0.001}{2}
\resultdef{vfi/bird_C_ed3dgs30k-drop10-vficbmnet_large_bsergb}{mask_psnr}{24.82}{0.06}{2}
\resultdef{vfi/bird_C_ed3dgs30k-drop10-vficbmnet_large_bsergb}{mask_ssim}{0.762}{0.001}{2}
\resultdef{vfi/bird_C_ed3dgs30k-drop10-vficbmnet_large_bsergb}{mid_mask_psnr}{24.44}{0.19}{2}
\resultdef{vfi/bird_C_ed3dgs30k-drop10-vficbmnet_large_bsergb}{mid_psnr}{31.72}{0.11}{2}
\resultdef{vfi/bird_C_ed3dgs30k-drop10-vficbmnet_large_bsergb}{psnr}{31.94}{0.04}{2}
\resultdef{vfi/bird_C_ed3dgs30k-drop10-vficbmnet_large_bsergb}{ssim}{0.899}{0.000}{2}
\resultdef{vfi/bird_C_ed3dgs30k-drop10-vfitimelens}{lpips}{0.089}{0.008}{2}
\resultdef{vfi/bird_C_ed3dgs30k-drop10-vfitimelens}{mask_lpips}{0.223}{0.028}{2}
\resultdef{vfi/bird_C_ed3dgs30k-drop10-vfitimelens}{mask_psnr}{24.93}{0.85}{2}
\resultdef{vfi/bird_C_ed3dgs30k-drop10-vfitimelens}{mask_ssim}{0.762}{0.006}{2}
\resultdef{vfi/bird_C_ed3dgs30k-drop10-vfitimelens}{mid_mask_psnr}{24.34}{0.68}{2}
\resultdef{vfi/bird_C_ed3dgs30k-drop10-vfitimelens}{mid_psnr}{31.43}{0.31}{2}
\resultdef{vfi/bird_C_ed3dgs30k-drop10-vfitimelens}{psnr}{31.85}{0.46}{2}
\resultdef{vfi/bird_C_ed3dgs30k-drop10-vfitimelens}{ssim}{0.897}{0.000}{2}
\resultdef{vfi/excavator_C_bases-F10-fin-vficbmnet_large_bsergb}{lpips}{0.107}{0.001}{2}
\resultdef{vfi/excavator_C_bases-F10-fin-vficbmnet_large_bsergb}{mask_lpips}{0.149}{0.001}{2}
\resultdef{vfi/excavator_C_bases-F10-fin-vficbmnet_large_bsergb}{mask_psnr}{27.95}{0.02}{2}
\resultdef{vfi/excavator_C_bases-F10-fin-vficbmnet_large_bsergb}{mask_ssim}{0.827}{0.001}{2}
\resultdef{vfi/excavator_C_bases-F10-fin-vficbmnet_large_bsergb}{mid_mask_psnr}{27.49}{0.07}{2}
\resultdef{vfi/excavator_C_bases-F10-fin-vficbmnet_large_bsergb}{mid_psnr}{31.20}{0.20}{2}
\resultdef{vfi/excavator_C_bases-F10-fin-vficbmnet_large_bsergb}{psnr}{31.76}{0.09}{2}
\resultdef{vfi/excavator_C_bases-F10-fin-vficbmnet_large_bsergb}{ssim}{0.912}{0.000}{2}
\resultdef{vfi/excavator_C_bases-F10-fin-vfitimelens}{lpips}{0.095}{0.000}{2}
\resultdef{vfi/excavator_C_bases-F10-fin-vfitimelens}{mask_lpips}{0.137}{0.002}{2}
\resultdef{vfi/excavator_C_bases-F10-fin-vfitimelens}{mask_psnr}{27.85}{0.08}{2}
\resultdef{vfi/excavator_C_bases-F10-fin-vfitimelens}{mask_ssim}{0.830}{0.001}{2}
\resultdef{vfi/excavator_C_bases-F10-fin-vfitimelens}{mid_mask_psnr}{27.45}{0.03}{2}
\resultdef{vfi/excavator_C_bases-F10-fin-vfitimelens}{mid_psnr}{31.83}{0.01}{2}
\resultdef{vfi/excavator_C_bases-F10-fin-vfitimelens}{psnr}{32.19}{0.05}{2}
\resultdef{vfi/excavator_C_bases-F10-fin-vfitimelens}{ssim}{0.919}{0.000}{2}
\resultdef{vfi/excavator_C_bases-F10-fin-vfitimelens-w03}{lpips}{0.119}{}{1}
\resultdef{vfi/excavator_C_bases-F10-fin-vfitimelens-w03}{mask_lpips}{0.178}{}{1}
\resultdef{vfi/excavator_C_bases-F10-fin-vfitimelens-w03}{mask_psnr}{26.89}{}{1}
\resultdef{vfi/excavator_C_bases-F10-fin-vfitimelens-w03}{mask_ssim}{0.806}{}{1}
\resultdef{vfi/excavator_C_bases-F10-fin-vfitimelens-w03}{mid_mask_psnr}{26.54}{}{1}
\resultdef{vfi/excavator_C_bases-F10-fin-vfitimelens-w03}{mid_psnr}{31.04}{}{1}
\resultdef{vfi/excavator_C_bases-F10-fin-vfitimelens-w03}{psnr}{31.33}{}{1}
\resultdef{vfi/excavator_C_bases-F10-fin-vfitimelens-w03}{ssim}{0.910}{}{1}
\resultdef{vfi/excavator_C_bases-F10-rgb-vfitimelens}{lpips}{0.073}{}{1}
\resultdef{vfi/excavator_C_bases-F10-rgb-vfitimelens}{mask_lpips}{0.098}{}{1}
\resultdef{vfi/excavator_C_bases-F10-rgb-vfitimelens}{mask_psnr}{27.58}{}{1}
\resultdef{vfi/excavator_C_bases-F10-rgb-vfitimelens}{mask_ssim}{0.833}{}{1}
\resultdef{vfi/excavator_C_bases-F10-rgb-vfitimelens}{mid_mask_psnr}{26.95}{}{1}
\resultdef{vfi/excavator_C_bases-F10-rgb-vfitimelens}{mid_psnr}{31.58}{}{1}
\resultdef{vfi/excavator_C_bases-F10-rgb-vfitimelens}{psnr}{32.14}{}{1}
\resultdef{vfi/excavator_C_bases-F10-rgb-vfitimelens}{ssim}{0.920}{}{1}
\resultdef{vfi/excavator_C_ed3dgs30k-drop10-vficbmnet_large_bsergb}{lpips}{0.117}{0.006}{2}
\resultdef{vfi/excavator_C_ed3dgs30k-drop10-vficbmnet_large_bsergb}{mask_lpips}{0.168}{0.011}{2}
\resultdef{vfi/excavator_C_ed3dgs30k-drop10-vficbmnet_large_bsergb}{mask_psnr}{26.97}{0.48}{2}
\resultdef{vfi/excavator_C_ed3dgs30k-drop10-vficbmnet_large_bsergb}{mask_ssim}{0.810}{0.008}{2}
\resultdef{vfi/excavator_C_ed3dgs30k-drop10-vficbmnet_large_bsergb}{mid_mask_psnr}{26.74}{0.32}{2}
\resultdef{vfi/excavator_C_ed3dgs30k-drop10-vficbmnet_large_bsergb}{mid_psnr}{31.27}{0.21}{2}
\resultdef{vfi/excavator_C_ed3dgs30k-drop10-vficbmnet_large_bsergb}{psnr}{31.44}{0.33}{2}
\resultdef{vfi/excavator_C_ed3dgs30k-drop10-vficbmnet_large_bsergb}{ssim}{0.911}{0.002}{2}
\resultdef{vfi/excavator_C_ed3dgs30k-drop10-vfitimelens}{lpips}{0.109}{0.001}{2}
\resultdef{vfi/excavator_C_ed3dgs30k-drop10-vfitimelens}{mask_lpips}{0.160}{0.004}{2}
\resultdef{vfi/excavator_C_ed3dgs30k-drop10-vfitimelens}{mask_psnr}{26.80}{0.12}{2}
\resultdef{vfi/excavator_C_ed3dgs30k-drop10-vfitimelens}{mask_ssim}{0.813}{0.000}{2}
\resultdef{vfi/excavator_C_ed3dgs30k-drop10-vfitimelens}{mid_mask_psnr}{26.44}{0.10}{2}
\resultdef{vfi/excavator_C_ed3dgs30k-drop10-vfitimelens}{mid_psnr}{31.55}{0.05}{2}
\resultdef{vfi/excavator_C_ed3dgs30k-drop10-vfitimelens}{psnr}{31.85}{0.05}{2}
\resultdef{vfi/excavator_C_ed3dgs30k-drop10-vfitimelens}{ssim}{0.918}{0.001}{2}
\resultdef{vfi/jeep_C_ed3dgs30k-posefix-drop10-vficbmnet_large_bsergb}{lpips}{0.062}{}{1}
\resultdef{vfi/jeep_C_ed3dgs30k-posefix-drop10-vficbmnet_large_bsergb}{mask_lpips}{0.134}{}{1}
\resultdef{vfi/jeep_C_ed3dgs30k-posefix-drop10-vficbmnet_large_bsergb}{mask_psnr}{26.52}{}{1}
\resultdef{vfi/jeep_C_ed3dgs30k-posefix-drop10-vficbmnet_large_bsergb}{mask_ssim}{0.763}{}{1}
\resultdef{vfi/jeep_C_ed3dgs30k-posefix-drop10-vficbmnet_large_bsergb}{mid_mask_psnr}{26.21}{}{1}
\resultdef{vfi/jeep_C_ed3dgs30k-posefix-drop10-vficbmnet_large_bsergb}{mid_psnr}{30.26}{}{1}
\resultdef{vfi/jeep_C_ed3dgs30k-posefix-drop10-vficbmnet_large_bsergb}{psnr}{30.80}{}{1}
\resultdef{vfi/jeep_C_ed3dgs30k-posefix-drop10-vficbmnet_large_bsergb}{ssim}{0.880}{}{1}
\resultdef{vfi/jeep_C_ed3dgs30k-posefix-drop10-vfitimelens}{lpips}{0.061}{}{1}
\resultdef{vfi/jeep_C_ed3dgs30k-posefix-drop10-vfitimelens}{mask_lpips}{0.148}{}{1}
\resultdef{vfi/jeep_C_ed3dgs30k-posefix-drop10-vfitimelens}{mask_psnr}{25.99}{}{1}
\resultdef{vfi/jeep_C_ed3dgs30k-posefix-drop10-vfitimelens}{mask_ssim}{0.749}{}{1}
\resultdef{vfi/jeep_C_ed3dgs30k-posefix-drop10-vfitimelens}{mid_mask_psnr}{25.63}{}{1}
\resultdef{vfi/jeep_C_ed3dgs30k-posefix-drop10-vfitimelens}{mid_psnr}{29.77}{}{1}
\resultdef{vfi/jeep_C_ed3dgs30k-posefix-drop10-vfitimelens}{psnr}{30.33}{}{1}
\resultdef{vfi/jeep_C_ed3dgs30k-posefix-drop10-vfitimelens}{ssim}{0.879}{}{1}
\resultdef{vfi/jeep_posefix_C_bases-F10-fin-vficbmnet_large_bsergb}{lpips}{0.060}{0.000}{2}
\resultdef{vfi/jeep_posefix_C_bases-F10-fin-vficbmnet_large_bsergb}{mask_lpips}{0.128}{0.002}{2}
\resultdef{vfi/jeep_posefix_C_bases-F10-fin-vficbmnet_large_bsergb}{mask_psnr}{26.32}{0.04}{2}
\resultdef{vfi/jeep_posefix_C_bases-F10-fin-vficbmnet_large_bsergb}{mask_ssim}{0.762}{0.001}{2}
\resultdef{vfi/jeep_posefix_C_bases-F10-fin-vficbmnet_large_bsergb}{mid_mask_psnr}{26.08}{0.05}{2}
\resultdef{vfi/jeep_posefix_C_bases-F10-fin-vficbmnet_large_bsergb}{mid_psnr}{30.16}{0.02}{2}
\resultdef{vfi/jeep_posefix_C_bases-F10-fin-vficbmnet_large_bsergb}{psnr}{30.64}{0.03}{2}
\resultdef{vfi/jeep_posefix_C_bases-F10-fin-vficbmnet_large_bsergb}{ssim}{0.880}{0.000}{2}
\resultdef{vfi/jeep_posefix_C_bases-F10-fin-vfitimelens}{lpips}{0.060}{0.001}{2}
\resultdef{vfi/jeep_posefix_C_bases-F10-fin-vfitimelens}{mask_lpips}{0.139}{0.001}{2}
\resultdef{vfi/jeep_posefix_C_bases-F10-fin-vfitimelens}{mask_psnr}{25.85}{0.04}{2}
\resultdef{vfi/jeep_posefix_C_bases-F10-fin-vfitimelens}{mask_ssim}{0.749}{0.000}{2}
\resultdef{vfi/jeep_posefix_C_bases-F10-fin-vfitimelens}{mid_mask_psnr}{25.55}{0.06}{2}
\resultdef{vfi/jeep_posefix_C_bases-F10-fin-vfitimelens}{mid_psnr}{29.85}{0.02}{2}
\resultdef{vfi/jeep_posefix_C_bases-F10-fin-vfitimelens}{psnr}{30.32}{0.02}{2}
\resultdef{vfi/jeep_posefix_C_bases-F10-fin-vfitimelens}{ssim}{0.878}{0.000}{2}
\resultdef{vfi/jeep_posefix_C_bases-F10-fin-vfitimelens-w03}{lpips}{0.079}{}{1}
\resultdef{vfi/jeep_posefix_C_bases-F10-fin-vfitimelens-w03}{mask_lpips}{0.191}{}{1}
\resultdef{vfi/jeep_posefix_C_bases-F10-fin-vfitimelens-w03}{mask_psnr}{24.84}{}{1}
\resultdef{vfi/jeep_posefix_C_bases-F10-fin-vfitimelens-w03}{mask_ssim}{0.719}{}{1}
\resultdef{vfi/jeep_posefix_C_bases-F10-fin-vfitimelens-w03}{mid_mask_psnr}{24.62}{}{1}
\resultdef{vfi/jeep_posefix_C_bases-F10-fin-vfitimelens-w03}{mid_psnr}{29.24}{}{1}
\resultdef{vfi/jeep_posefix_C_bases-F10-fin-vfitimelens-w03}{psnr}{29.61}{}{1}
\resultdef{vfi/jeep_posefix_C_bases-F10-fin-vfitimelens-w03}{ssim}{0.872}{}{1}
\resultdef{vfi/jeep_posefix_C_bases-F10-rgb-vfitimelens}{lpips}{0.052}{}{1}
\resultdef{vfi/jeep_posefix_C_bases-F10-rgb-vfitimelens}{mask_lpips}{0.108}{}{1}
\resultdef{vfi/jeep_posefix_C_bases-F10-rgb-vfitimelens}{mask_psnr}{25.93}{}{1}
\resultdef{vfi/jeep_posefix_C_bases-F10-rgb-vfitimelens}{mask_ssim}{0.752}{}{1}
\resultdef{vfi/jeep_posefix_C_bases-F10-rgb-vfitimelens}{mid_mask_psnr}{25.50}{}{1}
\resultdef{vfi/jeep_posefix_C_bases-F10-rgb-vfitimelens}{mid_psnr}{29.67}{}{1}
\resultdef{vfi/jeep_posefix_C_bases-F10-rgb-vfitimelens}{psnr}{30.23}{}{1}
\resultdef{vfi/jeep_posefix_C_bases-F10-rgb-vfitimelens}{ssim}{0.879}{}{1}
\resultdef{vfi/sunflower_C_bases-F10-fin-vficbmnet_large_bsergb}{lpips}{0.083}{0.000}{2}
\resultdef{vfi/sunflower_C_bases-F10-fin-vficbmnet_large_bsergb}{mask_lpips}{0.147}{0.001}{2}
\resultdef{vfi/sunflower_C_bases-F10-fin-vficbmnet_large_bsergb}{mask_psnr}{21.69}{0.03}{2}
\resultdef{vfi/sunflower_C_bases-F10-fin-vficbmnet_large_bsergb}{mask_ssim}{0.758}{0.000}{2}
\resultdef{vfi/sunflower_C_bases-F10-fin-vficbmnet_large_bsergb}{mid_mask_psnr}{21.12}{0.01}{2}
\resultdef{vfi/sunflower_C_bases-F10-fin-vficbmnet_large_bsergb}{mid_psnr}{28.38}{0.01}{2}
\resultdef{vfi/sunflower_C_bases-F10-fin-vficbmnet_large_bsergb}{psnr}{28.74}{0.00}{2}
\resultdef{vfi/sunflower_C_bases-F10-fin-vficbmnet_large_bsergb}{ssim}{0.888}{0.000}{2}
\resultdef{vfi/sunflower_C_bases-F10-fin-vfitimelens}{lpips}{0.065}{0.000}{2}
\resultdef{vfi/sunflower_C_bases-F10-fin-vfitimelens}{mask_lpips}{0.100}{0.002}{2}
\resultdef{vfi/sunflower_C_bases-F10-fin-vfitimelens}{mask_psnr}{23.47}{0.03}{2}
\resultdef{vfi/sunflower_C_bases-F10-fin-vfitimelens}{mask_ssim}{0.766}{0.000}{2}
\resultdef{vfi/sunflower_C_bases-F10-fin-vfitimelens}{mid_mask_psnr}{22.20}{0.05}{2}
\resultdef{vfi/sunflower_C_bases-F10-fin-vfitimelens}{mid_psnr}{28.89}{0.03}{2}
\resultdef{vfi/sunflower_C_bases-F10-fin-vfitimelens}{psnr}{29.55}{0.02}{2}
\resultdef{vfi/sunflower_C_bases-F10-fin-vfitimelens}{ssim}{0.890}{0.000}{2}
\resultdef{vfi/sunflower_C_bases-F10-fin-vfitimelens-w03}{lpips}{0.072}{}{1}
\resultdef{vfi/sunflower_C_bases-F10-fin-vfitimelens-w03}{mask_lpips}{0.099}{}{1}
\resultdef{vfi/sunflower_C_bases-F10-fin-vfitimelens-w03}{mask_psnr}{23.92}{}{1}
\resultdef{vfi/sunflower_C_bases-F10-fin-vfitimelens-w03}{mask_ssim}{0.774}{}{1}
\resultdef{vfi/sunflower_C_bases-F10-fin-vfitimelens-w03}{mid_mask_psnr}{22.72}{}{1}
\resultdef{vfi/sunflower_C_bases-F10-fin-vfitimelens-w03}{mid_psnr}{28.82}{}{1}
\resultdef{vfi/sunflower_C_bases-F10-fin-vfitimelens-w03}{psnr}{29.36}{}{1}
\resultdef{vfi/sunflower_C_bases-F10-fin-vfitimelens-w03}{ssim}{0.885}{}{1}
\resultdef{vfi/sunflower_C_bases-F10-rgb-vfitimelens}{lpips}{0.060}{}{1}
\resultdef{vfi/sunflower_C_bases-F10-rgb-vfitimelens}{mask_lpips}{0.100}{}{1}
\resultdef{vfi/sunflower_C_bases-F10-rgb-vfitimelens}{mask_psnr}{23.16}{}{1}
\resultdef{vfi/sunflower_C_bases-F10-rgb-vfitimelens}{mask_ssim}{0.757}{}{1}
\resultdef{vfi/sunflower_C_bases-F10-rgb-vfitimelens}{mid_mask_psnr}{21.82}{}{1}
\resultdef{vfi/sunflower_C_bases-F10-rgb-vfitimelens}{mid_psnr}{28.74}{}{1}
\resultdef{vfi/sunflower_C_bases-F10-rgb-vfitimelens}{psnr}{29.49}{}{1}
\resultdef{vfi/sunflower_C_bases-F10-rgb-vfitimelens}{ssim}{0.890}{}{1}
\resultdef{vfi/sunflower_C_ed3dgs30k-drop10-vficbmnet_large_bsergb}{lpips}{0.107}{0.000}{2}
\resultdef{vfi/sunflower_C_ed3dgs30k-drop10-vficbmnet_large_bsergb}{mask_lpips}{0.224}{0.000}{2}
\resultdef{vfi/sunflower_C_ed3dgs30k-drop10-vficbmnet_large_bsergb}{mask_psnr}{20.06}{0.02}{2}
\resultdef{vfi/sunflower_C_ed3dgs30k-drop10-vficbmnet_large_bsergb}{mask_ssim}{0.713}{0.000}{2}
\resultdef{vfi/sunflower_C_ed3dgs30k-drop10-vficbmnet_large_bsergb}{mid_mask_psnr}{19.99}{0.04}{2}
\resultdef{vfi/sunflower_C_ed3dgs30k-drop10-vficbmnet_large_bsergb}{mid_psnr}{27.72}{0.03}{2}
\resultdef{vfi/sunflower_C_ed3dgs30k-drop10-vficbmnet_large_bsergb}{psnr}{27.78}{0.01}{2}
\resultdef{vfi/sunflower_C_ed3dgs30k-drop10-vficbmnet_large_bsergb}{ssim}{0.884}{0.000}{2}
\resultdef{vfi/sunflower_C_ed3dgs30k-drop10-vfitimelens}{lpips}{0.094}{0.001}{2}
\resultdef{vfi/sunflower_C_ed3dgs30k-drop10-vfitimelens}{mask_lpips}{0.188}{0.002}{2}
\resultdef{vfi/sunflower_C_ed3dgs30k-drop10-vfitimelens}{mask_psnr}{20.97}{0.03}{2}
\resultdef{vfi/sunflower_C_ed3dgs30k-drop10-vfitimelens}{mask_ssim}{0.717}{0.000}{2}
\resultdef{vfi/sunflower_C_ed3dgs30k-drop10-vfitimelens}{mid_mask_psnr}{20.76}{0.03}{2}
\resultdef{vfi/sunflower_C_ed3dgs30k-drop10-vfitimelens}{mid_psnr}{28.02}{0.02}{2}
\resultdef{vfi/sunflower_C_ed3dgs30k-drop10-vfitimelens}{psnr}{28.19}{0.01}{2}
\resultdef{vfi/sunflower_C_ed3dgs30k-drop10-vfitimelens}{ssim}{0.884}{0.000}{2}
\resultdef{vfidistill/bird_D_bases-F10-cbmLnone}{iter_ms_p50}{116}{}{1}
\resultdef{vfidistill/bird_D_bases-F10-cbmLnone}{iter_ms_p95}{199}{}{1}
\resultdef{vfidistill/bird_D_bases-F10-cbmLnone}{lpips}{0.080}{}{1}
\resultdef{vfidistill/bird_D_bases-F10-cbmLnone}{mask_lpips}{0.181}{}{1}
\resultdef{vfidistill/bird_D_bases-F10-cbmLnone}{mask_psnr}{24.05}{}{1}
\resultdef{vfidistill/bird_D_bases-F10-cbmLnone}{mask_ssim}{0.721}{}{1}
\resultdef{vfidistill/bird_D_bases-F10-cbmLnone}{mid_lpips}{0.089}{}{1}
\resultdef{vfidistill/bird_D_bases-F10-cbmLnone}{mid_mask_lpips}{0.206}{}{1}
\resultdef{vfidistill/bird_D_bases-F10-cbmLnone}{mid_mask_psnr}{23.98}{}{1}
\resultdef{vfidistill/bird_D_bases-F10-cbmLnone}{mid_mask_ssim}{0.736}{}{1}
\resultdef{vfidistill/bird_D_bases-F10-cbmLnone}{mid_psnr}{30.15}{}{1}
\resultdef{vfidistill/bird_D_bases-F10-cbmLnone}{mid_ssim}{0.884}{}{1}
\resultdef{vfidistill/bird_D_bases-F10-cbmLnone}{n_dynamic}{66850}{}{1}
\resultdef{vfidistill/bird_D_bases-F10-cbmLnone}{n_static}{98272}{}{1}
\resultdef{vfidistill/bird_D_bases-F10-cbmLnone}{psnr}{30.65}{}{1}
\resultdef{vfidistill/bird_D_bases-F10-cbmLnone}{ssim}{0.886}{}{1}
\resultdef{vfidistill/bird_D_bases-F10-cbmLnone}{train_minutes}{56}{}{1}
\resultdef{vfidistill/bird_D_bases-F10-fin}{iter_ms_p50}{104}{}{1}
\resultdef{vfidistill/bird_D_bases-F10-fin}{iter_ms_p95}{179}{}{1}
\resultdef{vfidistill/bird_D_bases-F10-fin}{lpips}{0.095}{}{1}
\resultdef{vfidistill/bird_D_bases-F10-fin}{mask_lpips}{0.199}{}{1}
\resultdef{vfidistill/bird_D_bases-F10-fin}{mask_psnr}{23.25}{}{1}
\resultdef{vfidistill/bird_D_bases-F10-fin}{mask_ssim}{0.708}{}{1}
\resultdef{vfidistill/bird_D_bases-F10-fin}{mid_lpips}{0.112}{}{1}
\resultdef{vfidistill/bird_D_bases-F10-fin}{mid_mask_lpips}{0.226}{}{1}
\resultdef{vfidistill/bird_D_bases-F10-fin}{mid_mask_psnr}{22.65}{}{1}
\resultdef{vfidistill/bird_D_bases-F10-fin}{mid_mask_ssim}{0.716}{}{1}
\resultdef{vfidistill/bird_D_bases-F10-fin}{mid_psnr}{28.18}{}{1}
\resultdef{vfidistill/bird_D_bases-F10-fin}{mid_ssim}{0.871}{}{1}
\resultdef{vfidistill/bird_D_bases-F10-fin}{n_dynamic}{51737}{}{1}
\resultdef{vfidistill/bird_D_bases-F10-fin}{n_static}{113984}{}{1}
\resultdef{vfidistill/bird_D_bases-F10-fin}{psnr}{29.19}{}{1}
\resultdef{vfidistill/bird_D_bases-F10-fin}{ssim}{0.877}{}{1}
\resultdef{vfidistill/bird_D_bases-F10-fin}{train_minutes}{50}{}{1}
\resultdef{vfidistill/bird_D_bases-F10-vfi_eventmin-t1}{iter_ms_p50}{159}{}{1}
\resultdef{vfidistill/bird_D_bases-F10-vfi_eventmin-t1}{iter_ms_p95}{333}{}{1}
\resultdef{vfidistill/bird_D_bases-F10-vfi_eventmin-t1}{lpips}{0.079}{}{1}
\resultdef{vfidistill/bird_D_bases-F10-vfi_eventmin-t1}{mask_lpips}{0.175}{}{1}
\resultdef{vfidistill/bird_D_bases-F10-vfi_eventmin-t1}{mask_psnr}{24.12}{}{1}
\resultdef{vfidistill/bird_D_bases-F10-vfi_eventmin-t1}{mask_ssim}{0.724}{}{1}
\resultdef{vfidistill/bird_D_bases-F10-vfi_eventmin-t1}{mid_lpips}{0.089}{}{1}
\resultdef{vfidistill/bird_D_bases-F10-vfi_eventmin-t1}{mid_mask_lpips}{0.202}{}{1}
\resultdef{vfidistill/bird_D_bases-F10-vfi_eventmin-t1}{mid_mask_psnr}{23.78}{}{1}
\resultdef{vfidistill/bird_D_bases-F10-vfi_eventmin-t1}{mid_mask_ssim}{0.731}{}{1}
\resultdef{vfidistill/bird_D_bases-F10-vfi_eventmin-t1}{mid_psnr}{29.88}{}{1}
\resultdef{vfidistill/bird_D_bases-F10-vfi_eventmin-t1}{mid_ssim}{0.882}{}{1}
\resultdef{vfidistill/bird_D_bases-F10-vfi_eventmin-t1}{n_dynamic}{73805}{}{1}
\resultdef{vfidistill/bird_D_bases-F10-vfi_eventmin-t1}{n_static}{83045}{}{1}
\resultdef{vfidistill/bird_D_bases-F10-vfi_eventmin-t1}{psnr}{30.52}{}{1}
\resultdef{vfidistill/bird_D_bases-F10-vfi_eventmin-t1}{ssim}{0.886}{}{1}
\resultdef{vfidistill/bird_D_bases-F10-vfi_eventmin-t1}{train_minutes}{81}{}{1}
\resultdef{vfidistill/bird_D_bases-F10-vfinone}{iter_ms_p50}{115}{}{1}
\resultdef{vfidistill/bird_D_bases-F10-vfinone}{iter_ms_p95}{195}{}{1}
\resultdef{vfidistill/bird_D_bases-F10-vfinone}{lpips}{0.078}{}{1}
\resultdef{vfidistill/bird_D_bases-F10-vfinone}{mask_lpips}{0.177}{}{1}
\resultdef{vfidistill/bird_D_bases-F10-vfinone}{mask_psnr}{24.06}{}{1}
\resultdef{vfidistill/bird_D_bases-F10-vfinone}{mask_ssim}{0.722}{}{1}
\resultdef{vfidistill/bird_D_bases-F10-vfinone}{mid_lpips}{0.088}{}{1}
\resultdef{vfidistill/bird_D_bases-F10-vfinone}{mid_mask_lpips}{0.208}{}{1}
\resultdef{vfidistill/bird_D_bases-F10-vfinone}{mid_mask_psnr}{23.50}{}{1}
\resultdef{vfidistill/bird_D_bases-F10-vfinone}{mid_mask_ssim}{0.730}{}{1}
\resultdef{vfidistill/bird_D_bases-F10-vfinone}{mid_psnr}{29.81}{}{1}
\resultdef{vfidistill/bird_D_bases-F10-vfinone}{mid_ssim}{0.883}{}{1}
\resultdef{vfidistill/bird_D_bases-F10-vfinone}{n_dynamic}{64912}{}{1}
\resultdef{vfidistill/bird_D_bases-F10-vfinone}{n_static}{83890}{}{1}
\resultdef{vfidistill/bird_D_bases-F10-vfinone}{psnr}{30.58}{}{1}
\resultdef{vfidistill/bird_D_bases-F10-vfinone}{ssim}{0.886}{}{1}
\resultdef{vfidistill/bird_D_bases-F10-vfinone}{train_minutes}{55}{}{1}
\resultdef{vfidistill/bird_D_bases-F10-vfisoft-t1}{iter_ms_p50}{117}{}{1}
\resultdef{vfidistill/bird_D_bases-F10-vfisoft-t1}{iter_ms_p95}{210}{}{1}
\resultdef{vfidistill/bird_D_bases-F10-vfisoft-t1}{lpips}{0.081}{}{1}
\resultdef{vfidistill/bird_D_bases-F10-vfisoft-t1}{mask_lpips}{0.186}{}{1}
\resultdef{vfidistill/bird_D_bases-F10-vfisoft-t1}{mask_psnr}{23.72}{}{1}
\resultdef{vfidistill/bird_D_bases-F10-vfisoft-t1}{mask_ssim}{0.719}{}{1}
\resultdef{vfidistill/bird_D_bases-F10-vfisoft-t1}{mid_lpips}{0.091}{}{1}
\resultdef{vfidistill/bird_D_bases-F10-vfisoft-t1}{mid_mask_lpips}{0.209}{}{1}
\resultdef{vfidistill/bird_D_bases-F10-vfisoft-t1}{mid_mask_psnr}{23.29}{}{1}
\resultdef{vfidistill/bird_D_bases-F10-vfisoft-t1}{mid_mask_ssim}{0.726}{}{1}
\resultdef{vfidistill/bird_D_bases-F10-vfisoft-t1}{mid_psnr}{29.59}{}{1}
\resultdef{vfidistill/bird_D_bases-F10-vfisoft-t1}{mid_ssim}{0.882}{}{1}
\resultdef{vfidistill/bird_D_bases-F10-vfisoft-t1}{n_dynamic}{59518}{}{1}
\resultdef{vfidistill/bird_D_bases-F10-vfisoft-t1}{n_static}{98694}{}{1}
\resultdef{vfidistill/bird_D_bases-F10-vfisoft-t1}{psnr}{30.27}{}{1}
\resultdef{vfidistill/bird_D_bases-F10-vfisoft-t1}{ssim}{0.885}{}{1}
\resultdef{vfidistill/bird_D_bases-F10-vfisoft-t1}{train_minutes}{60}{}{1}
\resultdef{vfidistill/bird_D_bases-F10-vfisoft-t2}{iter_ms_p50}{111}{}{1}
\resultdef{vfidistill/bird_D_bases-F10-vfisoft-t2}{iter_ms_p95}{207}{}{1}
\resultdef{vfidistill/bird_D_bases-F10-vfisoft-t2}{lpips}{0.080}{}{1}
\resultdef{vfidistill/bird_D_bases-F10-vfisoft-t2}{mask_lpips}{0.181}{}{1}
\resultdef{vfidistill/bird_D_bases-F10-vfisoft-t2}{mask_psnr}{23.76}{}{1}
\resultdef{vfidistill/bird_D_bases-F10-vfisoft-t2}{mask_ssim}{0.721}{}{1}
\resultdef{vfidistill/bird_D_bases-F10-vfisoft-t2}{mid_lpips}{0.091}{}{1}
\resultdef{vfidistill/bird_D_bases-F10-vfisoft-t2}{mid_mask_lpips}{0.210}{}{1}
\resultdef{vfidistill/bird_D_bases-F10-vfisoft-t2}{mid_mask_psnr}{23.50}{}{1}
\resultdef{vfidistill/bird_D_bases-F10-vfisoft-t2}{mid_mask_ssim}{0.730}{}{1}
\resultdef{vfidistill/bird_D_bases-F10-vfisoft-t2}{mid_psnr}{29.71}{}{1}
\resultdef{vfidistill/bird_D_bases-F10-vfisoft-t2}{mid_ssim}{0.883}{}{1}
\resultdef{vfidistill/bird_D_bases-F10-vfisoft-t2}{n_dynamic}{63740}{}{1}
\resultdef{vfidistill/bird_D_bases-F10-vfisoft-t2}{n_static}{82279}{}{1}
\resultdef{vfidistill/bird_D_bases-F10-vfisoft-t2}{psnr}{30.34}{}{1}
\resultdef{vfidistill/bird_D_bases-F10-vfisoft-t2}{ssim}{0.886}{}{1}
\resultdef{vfidistill/bird_D_bases-F10-vfisoft-t2}{train_minutes}{56}{}{1}
\resultdef{vfidistill/bird_D_vfidistill_smoke_v2}{iter_ms_p50}{25}{}{1}
\resultdef{vfidistill/bird_D_vfidistill_smoke_v2}{iter_ms_p95}{186}{}{1}
\resultdef{vfidistill/bird_D_vfidistill_smoke_v2}{lpips}{0.213}{}{1}
\resultdef{vfidistill/bird_D_vfidistill_smoke_v2}{mask_lpips}{0.410}{}{1}
\resultdef{vfidistill/bird_D_vfidistill_smoke_v2}{mask_psnr}{19.25}{}{1}
\resultdef{vfidistill/bird_D_vfidistill_smoke_v2}{mask_ssim}{0.707}{}{1}
\resultdef{vfidistill/bird_D_vfidistill_smoke_v2}{mid_lpips}{0.215}{}{1}
\resultdef{vfidistill/bird_D_vfidistill_smoke_v2}{mid_mask_lpips}{0.406}{}{1}
\resultdef{vfidistill/bird_D_vfidistill_smoke_v2}{mid_mask_psnr}{19.21}{}{1}
\resultdef{vfidistill/bird_D_vfidistill_smoke_v2}{mid_mask_ssim}{0.712}{}{1}
\resultdef{vfidistill/bird_D_vfidistill_smoke_v2}{mid_psnr}{24.16}{}{1}
\resultdef{vfidistill/bird_D_vfidistill_smoke_v2}{mid_ssim}{0.856}{}{1}
\resultdef{vfidistill/bird_D_vfidistill_smoke_v2}{n_dynamic}{267}{}{1}
\resultdef{vfidistill/bird_D_vfidistill_smoke_v2}{n_static}{15023}{}{1}
\resultdef{vfidistill/bird_D_vfidistill_smoke_v2}{psnr}{24.44}{}{1}
\resultdef{vfidistill/bird_D_vfidistill_smoke_v2}{ssim}{0.857}{}{1}
\resultdef{vfidistill/bird_D_vfidistill_smoke_v2}{train_minutes}{0}{}{1}
\resultdef{vfidistill/excavator_D_bases-F10-fin}{iter_ms_p50}{122}{}{1}
\resultdef{vfidistill/excavator_D_bases-F10-fin}{iter_ms_p95}{258}{}{1}
\resultdef{vfidistill/excavator_D_bases-F10-fin}{lpips}{0.123}{}{1}
\resultdef{vfidistill/excavator_D_bases-F10-fin}{mask_lpips}{0.176}{}{1}
\resultdef{vfidistill/excavator_D_bases-F10-fin}{mask_psnr}{23.83}{}{1}
\resultdef{vfidistill/excavator_D_bases-F10-fin}{mask_ssim}{0.748}{}{1}
\resultdef{vfidistill/excavator_D_bases-F10-fin}{mid_lpips}{0.149}{}{1}
\resultdef{vfidistill/excavator_D_bases-F10-fin}{mid_mask_lpips}{0.206}{}{1}
\resultdef{vfidistill/excavator_D_bases-F10-fin}{mid_mask_psnr}{22.50}{}{1}
\resultdef{vfidistill/excavator_D_bases-F10-fin}{mid_mask_ssim}{0.723}{}{1}
\resultdef{vfidistill/excavator_D_bases-F10-fin}{mid_psnr}{27.21}{}{1}
\resultdef{vfidistill/excavator_D_bases-F10-fin}{mid_ssim}{0.882}{}{1}
\resultdef{vfidistill/excavator_D_bases-F10-fin}{n_dynamic}{38723}{}{1}
\resultdef{vfidistill/excavator_D_bases-F10-fin}{n_static}{64091}{}{1}
\resultdef{vfidistill/excavator_D_bases-F10-fin}{psnr}{28.55}{}{1}
\resultdef{vfidistill/excavator_D_bases-F10-fin}{ssim}{0.894}{}{1}
\resultdef{vfidistill/excavator_D_bases-F10-fin}{train_minutes}{64}{}{1}
\resultdef{vfidistill/excavator_D_bases-F10-vfinone}{iter_ms_p50}{174}{}{1}
\resultdef{vfidistill/excavator_D_bases-F10-vfinone}{iter_ms_p95}{324}{}{1}
\resultdef{vfidistill/excavator_D_bases-F10-vfinone}{lpips}{0.105}{}{1}
\resultdef{vfidistill/excavator_D_bases-F10-vfinone}{mask_lpips}{0.156}{}{1}
\resultdef{vfidistill/excavator_D_bases-F10-vfinone}{mask_psnr}{25.08}{}{1}
\resultdef{vfidistill/excavator_D_bases-F10-vfinone}{mask_ssim}{0.769}{}{1}
\resultdef{vfidistill/excavator_D_bases-F10-vfinone}{mid_lpips}{0.122}{}{1}
\resultdef{vfidistill/excavator_D_bases-F10-vfinone}{mid_mask_lpips}{0.182}{}{1}
\resultdef{vfidistill/excavator_D_bases-F10-vfinone}{mid_mask_psnr}{24.01}{}{1}
\resultdef{vfidistill/excavator_D_bases-F10-vfinone}{mid_mask_ssim}{0.750}{}{1}
\resultdef{vfidistill/excavator_D_bases-F10-vfinone}{mid_psnr}{29.03}{}{1}
\resultdef{vfidistill/excavator_D_bases-F10-vfinone}{mid_ssim}{0.894}{}{1}
\resultdef{vfidistill/excavator_D_bases-F10-vfinone}{n_dynamic}{27763}{}{1}
\resultdef{vfidistill/excavator_D_bases-F10-vfinone}{n_static}{80837}{}{1}
\resultdef{vfidistill/excavator_D_bases-F10-vfinone}{psnr}{30.06}{}{1}
\resultdef{vfidistill/excavator_D_bases-F10-vfinone}{ssim}{0.903}{}{1}
\resultdef{vfidistill/excavator_D_bases-F10-vfinone}{train_minutes}{81}{}{1}
\resultdef{vfionly/cbmnet/bird_B_drop10}{lpips}{0.048}{}{2}
\resultdef{vfionly/cbmnet/bird_B_drop10}{mask_lpips}{0.098}{}{2}
\resultdef{vfionly/cbmnet/bird_B_drop10}{mask_psnr}{26.91}{}{2}
\resultdef{vfionly/cbmnet/bird_B_drop10}{mask_ssim}{0.781}{}{2}
\resultdef{vfionly/cbmnet/bird_B_drop10}{mid_lpips}{0.046}{}{2}
\resultdef{vfionly/cbmnet/bird_B_drop10}{mid_mask_lpips}{0.096}{}{2}
\resultdef{vfionly/cbmnet/bird_B_drop10}{mid_mask_psnr}{27.47}{}{2}
\resultdef{vfionly/cbmnet/bird_B_drop10}{mid_mask_ssim}{0.792}{}{2}
\resultdef{vfionly/cbmnet/bird_B_drop10}{mid_psnr}{32.75}{}{2}
\resultdef{vfionly/cbmnet/bird_B_drop10}{mid_ssim}{0.898}{}{2}
\resultdef{vfionly/cbmnet/bird_B_drop10}{psnr}{31.63}{}{2}
\resultdef{vfionly/cbmnet/bird_B_drop10}{ssim}{0.888}{}{2}
\resultdef{vfionly/cbmnet/bird_C_drop10}{lpips}{0.069}{}{2}
\resultdef{vfionly/cbmnet/bird_C_drop10}{mask_lpips}{0.147}{}{2}
\resultdef{vfionly/cbmnet/bird_C_drop10}{mask_psnr}{24.35}{}{2}
\resultdef{vfionly/cbmnet/bird_C_drop10}{mask_ssim}{0.738}{}{2}
\resultdef{vfionly/cbmnet/bird_C_drop10}{mid_lpips}{0.070}{}{2}
\resultdef{vfionly/cbmnet/bird_C_drop10}{mid_mask_lpips}{0.158}{}{2}
\resultdef{vfionly/cbmnet/bird_C_drop10}{mid_mask_psnr}{24.62}{}{2}
\resultdef{vfionly/cbmnet/bird_C_drop10}{mid_mask_ssim}{0.750}{}{2}
\resultdef{vfionly/cbmnet/bird_C_drop10}{mid_psnr}{30.06}{}{2}
\resultdef{vfionly/cbmnet/bird_C_drop10}{mid_ssim}{0.881}{}{2}
\resultdef{vfionly/cbmnet/bird_C_drop10}{psnr}{29.15}{}{2}
\resultdef{vfionly/cbmnet/bird_C_drop10}{ssim}{0.868}{}{2}
\resultdef{vfionly/cbmnet/bird_D_drop10}{lpips}{0.111}{}{2}
\resultdef{vfionly/cbmnet/bird_D_drop10}{mask_lpips}{0.221}{}{2}
\resultdef{vfionly/cbmnet/bird_D_drop10}{mask_psnr}{21.86}{}{2}
\resultdef{vfionly/cbmnet/bird_D_drop10}{mask_ssim}{0.693}{}{2}
\resultdef{vfionly/cbmnet/bird_D_drop10}{mid_lpips}{0.111}{}{2}
\resultdef{vfionly/cbmnet/bird_D_drop10}{mid_mask_lpips}{0.220}{}{2}
\resultdef{vfionly/cbmnet/bird_D_drop10}{mid_mask_psnr}{22.51}{}{2}
\resultdef{vfionly/cbmnet/bird_D_drop10}{mid_mask_ssim}{0.719}{}{2}
\resultdef{vfionly/cbmnet/bird_D_drop10}{mid_psnr}{27.40}{}{2}
\resultdef{vfionly/cbmnet/bird_D_drop10}{mid_ssim}{0.857}{}{2}
\resultdef{vfionly/cbmnet/bird_D_drop10}{psnr}{26.34}{}{2}
\resultdef{vfionly/cbmnet/bird_D_drop10}{ssim}{0.838}{}{2}
\resultdef{vfionly/cbmnet/excavator_B_drop10}{lpips}{0.055}{}{2}
\resultdef{vfionly/cbmnet/excavator_B_drop10}{mask_lpips}{0.073}{}{2}
\resultdef{vfionly/cbmnet/excavator_B_drop10}{mask_psnr}{27.11}{}{2}
\resultdef{vfionly/cbmnet/excavator_B_drop10}{mask_ssim}{0.821}{}{2}
\resultdef{vfionly/cbmnet/excavator_B_drop10}{mid_lpips}{0.050}{}{2}
\resultdef{vfionly/cbmnet/excavator_B_drop10}{mid_mask_lpips}{0.066}{}{2}
\resultdef{vfionly/cbmnet/excavator_B_drop10}{mid_mask_psnr}{28.72}{}{2}
\resultdef{vfionly/cbmnet/excavator_B_drop10}{mid_mask_ssim}{0.849}{}{2}
\resultdef{vfionly/cbmnet/excavator_B_drop10}{mid_psnr}{32.91}{}{2}
\resultdef{vfionly/cbmnet/excavator_B_drop10}{mid_ssim}{0.924}{}{2}
\resultdef{vfionly/cbmnet/excavator_B_drop10}{psnr}{31.07}{}{2}
\resultdef{vfionly/cbmnet/excavator_B_drop10}{ssim}{0.908}{}{2}
\resultdef{vfionly/cbmnet/excavator_C_drop10}{lpips}{0.084}{}{2}
\resultdef{vfionly/cbmnet/excavator_C_drop10}{mask_lpips}{0.120}{}{2}
\resultdef{vfionly/cbmnet/excavator_C_drop10}{mask_psnr}{24.64}{}{2}
\resultdef{vfionly/cbmnet/excavator_C_drop10}{mask_ssim}{0.769}{}{2}
\resultdef{vfionly/cbmnet/excavator_C_drop10}{mid_lpips}{0.085}{}{2}
\resultdef{vfionly/cbmnet/excavator_C_drop10}{mid_mask_lpips}{0.123}{}{2}
\resultdef{vfionly/cbmnet/excavator_C_drop10}{mid_mask_psnr}{25.32}{}{2}
\resultdef{vfionly/cbmnet/excavator_C_drop10}{mid_mask_ssim}{0.788}{}{2}
\resultdef{vfionly/cbmnet/excavator_C_drop10}{mid_psnr}{29.23}{}{2}
\resultdef{vfionly/cbmnet/excavator_C_drop10}{mid_ssim}{0.895}{}{2}
\resultdef{vfionly/cbmnet/excavator_C_drop10}{psnr}{28.55}{}{2}
\resultdef{vfionly/cbmnet/excavator_C_drop10}{ssim}{0.886}{}{2}
\resultdef{vfionly/cbmnet/excavator_D_drop10}{lpips}{0.137}{}{2}
\resultdef{vfionly/cbmnet/excavator_D_drop10}{mask_lpips}{0.194}{}{2}
\resultdef{vfionly/cbmnet/excavator_D_drop10}{mask_psnr}{22.13}{}{2}
\resultdef{vfionly/cbmnet/excavator_D_drop10}{mask_ssim}{0.700}{}{2}
\resultdef{vfionly/cbmnet/excavator_D_drop10}{mid_lpips}{0.138}{}{2}
\resultdef{vfionly/cbmnet/excavator_D_drop10}{mid_mask_lpips}{0.197}{}{2}
\resultdef{vfionly/cbmnet/excavator_D_drop10}{mid_mask_psnr}{22.58}{}{2}
\resultdef{vfionly/cbmnet/excavator_D_drop10}{mid_mask_ssim}{0.716}{}{2}
\resultdef{vfionly/cbmnet/excavator_D_drop10}{mid_psnr}{26.39}{}{2}
\resultdef{vfionly/cbmnet/excavator_D_drop10}{mid_ssim}{0.861}{}{2}
\resultdef{vfionly/cbmnet/excavator_D_drop10}{psnr}{25.82}{}{2}
\resultdef{vfionly/cbmnet/excavator_D_drop10}{ssim}{0.853}{}{2}
\resultdef{vfionly/cbmnet/jeep_posefix_B_drop10}{lpips}{0.039}{}{2}
\resultdef{vfionly/cbmnet/jeep_posefix_B_drop10}{mask_lpips}{0.087}{}{2}
\resultdef{vfionly/cbmnet/jeep_posefix_B_drop10}{mask_psnr}{24.51}{}{2}
\resultdef{vfionly/cbmnet/jeep_posefix_B_drop10}{mask_ssim}{0.723}{}{2}
\resultdef{vfionly/cbmnet/jeep_posefix_B_drop10}{mid_lpips}{0.036}{}{2}
\resultdef{vfionly/cbmnet/jeep_posefix_B_drop10}{mid_mask_lpips}{0.076}{}{2}
\resultdef{vfionly/cbmnet/jeep_posefix_B_drop10}{mid_mask_psnr}{25.95}{}{2}
\resultdef{vfionly/cbmnet/jeep_posefix_B_drop10}{mid_mask_ssim}{0.778}{}{2}
\resultdef{vfionly/cbmnet/jeep_posefix_B_drop10}{mid_psnr}{30.49}{}{2}
\resultdef{vfionly/cbmnet/jeep_posefix_B_drop10}{mid_ssim}{0.889}{}{2}
\resultdef{vfionly/cbmnet/jeep_posefix_B_drop10}{psnr}{29.24}{}{2}
\resultdef{vfionly/cbmnet/jeep_posefix_B_drop10}{ssim}{0.874}{}{2}
\resultdef{vfionly/cbmnet/jeep_posefix_C_drop10}{lpips}{0.052}{}{2}
\resultdef{vfionly/cbmnet/jeep_posefix_C_drop10}{mask_lpips}{0.128}{}{2}
\resultdef{vfionly/cbmnet/jeep_posefix_C_drop10}{mask_psnr}{22.73}{}{2}
\resultdef{vfionly/cbmnet/jeep_posefix_C_drop10}{mask_ssim}{0.669}{}{2}
\resultdef{vfionly/cbmnet/jeep_posefix_C_drop10}{mid_lpips}{0.049}{}{2}
\resultdef{vfionly/cbmnet/jeep_posefix_C_drop10}{mid_mask_lpips}{0.124}{}{2}
\resultdef{vfionly/cbmnet/jeep_posefix_C_drop10}{mid_mask_psnr}{23.40}{}{2}
\resultdef{vfionly/cbmnet/jeep_posefix_C_drop10}{mid_mask_ssim}{0.709}{}{2}
\resultdef{vfionly/cbmnet/jeep_posefix_C_drop10}{mid_psnr}{28.50}{}{2}
\resultdef{vfionly/cbmnet/jeep_posefix_C_drop10}{mid_ssim}{0.874}{}{2}
\resultdef{vfionly/cbmnet/jeep_posefix_C_drop10}{psnr}{27.39}{}{2}
\resultdef{vfionly/cbmnet/jeep_posefix_C_drop10}{ssim}{0.857}{}{2}
\resultdef{vfionly/cbmnet/jeep_posefix_D_drop10}{lpips}{0.081}{}{2}
\resultdef{vfionly/cbmnet/jeep_posefix_D_drop10}{mask_lpips}{0.198}{}{2}
\resultdef{vfionly/cbmnet/jeep_posefix_D_drop10}{mask_psnr}{20.48}{}{2}
\resultdef{vfionly/cbmnet/jeep_posefix_D_drop10}{mask_ssim}{0.583}{}{2}
\resultdef{vfionly/cbmnet/jeep_posefix_D_drop10}{mid_lpips}{0.075}{}{2}
\resultdef{vfionly/cbmnet/jeep_posefix_D_drop10}{mid_mask_lpips}{0.184}{}{2}
\resultdef{vfionly/cbmnet/jeep_posefix_D_drop10}{mid_mask_psnr}{21.31}{}{2}
\resultdef{vfionly/cbmnet/jeep_posefix_D_drop10}{mid_mask_ssim}{0.628}{}{2}
\resultdef{vfionly/cbmnet/jeep_posefix_D_drop10}{mid_psnr}{26.02}{}{2}
\resultdef{vfionly/cbmnet/jeep_posefix_D_drop10}{mid_ssim}{0.844}{}{2}
\resultdef{vfionly/cbmnet/jeep_posefix_D_drop10}{psnr}{24.82}{}{2}
\resultdef{vfionly/cbmnet/jeep_posefix_D_drop10}{ssim}{0.819}{}{2}
\resultdef{vfionly/cbmnet/sunflower_B_drop10}{lpips}{0.057}{}{2}
\resultdef{vfionly/cbmnet/sunflower_B_drop10}{mask_lpips}{0.091}{}{2}
\resultdef{vfionly/cbmnet/sunflower_B_drop10}{mask_psnr}{22.15}{}{2}
\resultdef{vfionly/cbmnet/sunflower_B_drop10}{mask_ssim}{0.715}{}{2}
\resultdef{vfionly/cbmnet/sunflower_B_drop10}{mid_lpips}{0.055}{}{2}
\resultdef{vfionly/cbmnet/sunflower_B_drop10}{mid_mask_lpips}{0.087}{}{2}
\resultdef{vfionly/cbmnet/sunflower_B_drop10}{mid_mask_psnr}{22.26}{}{2}
\resultdef{vfionly/cbmnet/sunflower_B_drop10}{mid_mask_ssim}{0.716}{}{2}
\resultdef{vfionly/cbmnet/sunflower_B_drop10}{mid_psnr}{27.53}{}{2}
\resultdef{vfionly/cbmnet/sunflower_B_drop10}{mid_ssim}{0.868}{}{2}
\resultdef{vfionly/cbmnet/sunflower_B_drop10}{psnr}{26.84}{}{2}
\resultdef{vfionly/cbmnet/sunflower_B_drop10}{ssim}{0.859}{}{2}
\resultdef{vfionly/cbmnet/sunflower_C_drop10}{lpips}{0.086}{}{2}
\resultdef{vfionly/cbmnet/sunflower_C_drop10}{mask_lpips}{0.147}{}{2}
\resultdef{vfionly/cbmnet/sunflower_C_drop10}{mask_psnr}{19.80}{}{2}
\resultdef{vfionly/cbmnet/sunflower_C_drop10}{mask_ssim}{0.666}{}{2}
\resultdef{vfionly/cbmnet/sunflower_C_drop10}{mid_lpips}{0.090}{}{2}
\resultdef{vfionly/cbmnet/sunflower_C_drop10}{mid_mask_lpips}{0.163}{}{2}
\resultdef{vfionly/cbmnet/sunflower_C_drop10}{mid_mask_psnr}{19.08}{}{2}
\resultdef{vfionly/cbmnet/sunflower_C_drop10}{mid_mask_ssim}{0.653}{}{2}
\resultdef{vfionly/cbmnet/sunflower_C_drop10}{mid_psnr}{24.81}{}{2}
\resultdef{vfionly/cbmnet/sunflower_C_drop10}{mid_ssim}{0.845}{}{2}
\resultdef{vfionly/cbmnet/sunflower_C_drop10}{psnr}{24.44}{}{2}
\resultdef{vfionly/cbmnet/sunflower_C_drop10}{ssim}{0.832}{}{2}
\resultdef{vfionly/cbmnet/sunflower_D_drop10}{lpips}{0.120}{}{2}
\resultdef{vfionly/cbmnet/sunflower_D_drop10}{mask_lpips}{0.187}{}{2}
\resultdef{vfionly/cbmnet/sunflower_D_drop10}{mask_psnr}{19.32}{}{2}
\resultdef{vfionly/cbmnet/sunflower_D_drop10}{mask_ssim}{0.651}{}{2}
\resultdef{vfionly/cbmnet/sunflower_D_drop10}{mid_lpips}{0.123}{}{2}
\resultdef{vfionly/cbmnet/sunflower_D_drop10}{mid_mask_lpips}{0.201}{}{2}
\resultdef{vfionly/cbmnet/sunflower_D_drop10}{mid_mask_psnr}{18.79}{}{2}
\resultdef{vfionly/cbmnet/sunflower_D_drop10}{mid_mask_ssim}{0.651}{}{2}
\resultdef{vfionly/cbmnet/sunflower_D_drop10}{mid_psnr}{23.07}{}{2}
\resultdef{vfionly/cbmnet/sunflower_D_drop10}{mid_ssim}{0.812}{}{2}
\resultdef{vfionly/cbmnet/sunflower_D_drop10}{psnr}{22.50}{}{2}
\resultdef{vfionly/cbmnet/sunflower_D_drop10}{ssim}{0.793}{}{2}
\resultdef{vfionly/cbmnet_large_bsergb/bird_B_drop10}{lpips}{0.035}{}{2}
\resultdef{vfionly/cbmnet_large_bsergb/bird_B_drop10}{mask_lpips}{0.058}{}{2}
\resultdef{vfionly/cbmnet_large_bsergb/bird_B_drop10}{mask_psnr}{31.82}{}{2}
\resultdef{vfionly/cbmnet_large_bsergb/bird_B_drop10}{mask_ssim}{0.851}{}{2}
\resultdef{vfionly/cbmnet_large_bsergb/bird_B_drop10}{mid_lpips}{0.036}{}{2}
\resultdef{vfionly/cbmnet_large_bsergb/bird_B_drop10}{mid_mask_lpips}{0.061}{}{2}
\resultdef{vfionly/cbmnet_large_bsergb/bird_B_drop10}{mid_mask_psnr}{31.57}{}{2}
\resultdef{vfionly/cbmnet_large_bsergb/bird_B_drop10}{mid_mask_ssim}{0.848}{}{2}
\resultdef{vfionly/cbmnet_large_bsergb/bird_B_drop10}{mid_psnr}{36.28}{}{2}
\resultdef{vfionly/cbmnet_large_bsergb/bird_B_drop10}{mid_ssim}{0.915}{}{2}
\resultdef{vfionly/cbmnet_large_bsergb/bird_B_drop10}{psnr}{36.21}{}{2}
\resultdef{vfionly/cbmnet_large_bsergb/bird_B_drop10}{ssim}{0.913}{}{2}
\resultdef{vfionly/cbmnet_large_bsergb/bird_C_drop10}{lpips}{0.041}{}{2}
\resultdef{vfionly/cbmnet_large_bsergb/bird_C_drop10}{mask_lpips}{0.076}{}{2}
\resultdef{vfionly/cbmnet_large_bsergb/bird_C_drop10}{mask_psnr}{29.64}{}{2}
\resultdef{vfionly/cbmnet_large_bsergb/bird_C_drop10}{mask_ssim}{0.819}{}{2}
\resultdef{vfionly/cbmnet_large_bsergb/bird_C_drop10}{mid_lpips}{0.047}{}{2}
\resultdef{vfionly/cbmnet_large_bsergb/bird_C_drop10}{mid_mask_lpips}{0.091}{}{2}
\resultdef{vfionly/cbmnet_large_bsergb/bird_C_drop10}{mid_mask_psnr}{28.56}{}{2}
\resultdef{vfionly/cbmnet_large_bsergb/bird_C_drop10}{mid_mask_ssim}{0.804}{}{2}
\resultdef{vfionly/cbmnet_large_bsergb/bird_C_drop10}{mid_psnr}{34.10}{}{2}
\resultdef{vfionly/cbmnet_large_bsergb/bird_C_drop10}{mid_ssim}{0.905}{}{2}
\resultdef{vfionly/cbmnet_large_bsergb/bird_C_drop10}{psnr}{34.81}{}{2}
\resultdef{vfionly/cbmnet_large_bsergb/bird_C_drop10}{ssim}{0.907}{}{2}
\resultdef{vfionly/cbmnet_large_bsergb/bird_D_drop10}{lpips}{0.058}{}{2}
\resultdef{vfionly/cbmnet_large_bsergb/bird_D_drop10}{mask_lpips}{0.117}{}{2}
\resultdef{vfionly/cbmnet_large_bsergb/bird_D_drop10}{mask_psnr}{26.83}{}{2}
\resultdef{vfionly/cbmnet_large_bsergb/bird_D_drop10}{mask_ssim}{0.769}{}{2}
\resultdef{vfionly/cbmnet_large_bsergb/bird_D_drop10}{mid_lpips}{0.064}{}{2}
\resultdef{vfionly/cbmnet_large_bsergb/bird_D_drop10}{mid_mask_lpips}{0.133}{}{2}
\resultdef{vfionly/cbmnet_large_bsergb/bird_D_drop10}{mid_mask_psnr}{25.79}{}{2}
\resultdef{vfionly/cbmnet_large_bsergb/bird_D_drop10}{mid_mask_ssim}{0.754}{}{2}
\resultdef{vfionly/cbmnet_large_bsergb/bird_D_drop10}{mid_psnr}{31.62}{}{2}
\resultdef{vfionly/cbmnet_large_bsergb/bird_D_drop10}{mid_ssim}{0.891}{}{2}
\resultdef{vfionly/cbmnet_large_bsergb/bird_D_drop10}{psnr}{32.36}{}{2}
\resultdef{vfionly/cbmnet_large_bsergb/bird_D_drop10}{ssim}{0.891}{}{2}
\resultdef{vfionly/cbmnet_large_bsergb/excavator_B_drop10}{lpips}{0.051}{}{2}
\resultdef{vfionly/cbmnet_large_bsergb/excavator_B_drop10}{mask_lpips}{0.062}{}{2}
\resultdef{vfionly/cbmnet_large_bsergb/excavator_B_drop10}{mask_psnr}{30.62}{}{2}
\resultdef{vfionly/cbmnet_large_bsergb/excavator_B_drop10}{mask_ssim}{0.873}{}{2}
\resultdef{vfionly/cbmnet_large_bsergb/excavator_B_drop10}{mid_lpips}{0.054}{}{2}
\resultdef{vfionly/cbmnet_large_bsergb/excavator_B_drop10}{mid_mask_lpips}{0.067}{}{2}
\resultdef{vfionly/cbmnet_large_bsergb/excavator_B_drop10}{mid_mask_psnr}{30.22}{}{2}
\resultdef{vfionly/cbmnet_large_bsergb/excavator_B_drop10}{mid_mask_ssim}{0.868}{}{2}
\resultdef{vfionly/cbmnet_large_bsergb/excavator_B_drop10}{mid_psnr}{33.89}{}{2}
\resultdef{vfionly/cbmnet_large_bsergb/excavator_B_drop10}{mid_ssim}{0.927}{}{2}
\resultdef{vfionly/cbmnet_large_bsergb/excavator_B_drop10}{psnr}{34.08}{}{2}
\resultdef{vfionly/cbmnet_large_bsergb/excavator_B_drop10}{ssim}{0.927}{}{2}
\resultdef{vfionly/cbmnet_large_bsergb/excavator_C_drop10}{lpips}{0.070}{}{2}
\resultdef{vfionly/cbmnet_large_bsergb/excavator_C_drop10}{mask_lpips}{0.091}{}{2}
\resultdef{vfionly/cbmnet_large_bsergb/excavator_C_drop10}{mask_psnr}{28.99}{}{2}
\resultdef{vfionly/cbmnet_large_bsergb/excavator_C_drop10}{mask_ssim}{0.845}{}{2}
\resultdef{vfionly/cbmnet_large_bsergb/excavator_C_drop10}{mid_lpips}{0.084}{}{2}
\resultdef{vfionly/cbmnet_large_bsergb/excavator_C_drop10}{mid_mask_lpips}{0.112}{}{2}
\resultdef{vfionly/cbmnet_large_bsergb/excavator_C_drop10}{mid_mask_psnr}{28.33}{}{2}
\resultdef{vfionly/cbmnet_large_bsergb/excavator_C_drop10}{mid_mask_ssim}{0.833}{}{2}
\resultdef{vfionly/cbmnet_large_bsergb/excavator_C_drop10}{mid_psnr}{31.09}{}{2}
\resultdef{vfionly/cbmnet_large_bsergb/excavator_C_drop10}{mid_ssim}{0.908}{}{2}
\resultdef{vfionly/cbmnet_large_bsergb/excavator_C_drop10}{psnr}{32.13}{}{2}
\resultdef{vfionly/cbmnet_large_bsergb/excavator_C_drop10}{ssim}{0.915}{}{2}
\resultdef{vfionly/cbmnet_large_bsergb/excavator_D_drop10}{lpips}{0.098}{}{2}
\resultdef{vfionly/cbmnet_large_bsergb/excavator_D_drop10}{mask_lpips}{0.135}{}{2}
\resultdef{vfionly/cbmnet_large_bsergb/excavator_D_drop10}{mask_psnr}{26.91}{}{2}
\resultdef{vfionly/cbmnet_large_bsergb/excavator_D_drop10}{mask_ssim}{0.806}{}{2}
\resultdef{vfionly/cbmnet_large_bsergb/excavator_D_drop10}{mid_lpips}{0.116}{}{2}
\resultdef{vfionly/cbmnet_large_bsergb/excavator_D_drop10}{mid_mask_lpips}{0.162}{}{2}
\resultdef{vfionly/cbmnet_large_bsergb/excavator_D_drop10}{mid_mask_psnr}{26.00}{}{2}
\resultdef{vfionly/cbmnet_large_bsergb/excavator_D_drop10}{mid_mask_ssim}{0.790}{}{2}
\resultdef{vfionly/cbmnet_large_bsergb/excavator_D_drop10}{mid_psnr}{28.65}{}{2}
\resultdef{vfionly/cbmnet_large_bsergb/excavator_D_drop10}{mid_ssim}{0.888}{}{2}
\resultdef{vfionly/cbmnet_large_bsergb/excavator_D_drop10}{psnr}{29.86}{}{2}
\resultdef{vfionly/cbmnet_large_bsergb/excavator_D_drop10}{ssim}{0.897}{}{2}
\resultdef{vfionly/cbmnet_large_bsergb/jeep_posefix_B_drop10}{lpips}{0.030}{}{2}
\resultdef{vfionly/cbmnet_large_bsergb/jeep_posefix_B_drop10}{mask_lpips}{0.036}{}{2}
\resultdef{vfionly/cbmnet_large_bsergb/jeep_posefix_B_drop10}{mask_psnr}{29.91}{}{2}
\resultdef{vfionly/cbmnet_large_bsergb/jeep_posefix_B_drop10}{mask_ssim}{0.860}{}{2}
\resultdef{vfionly/cbmnet_large_bsergb/jeep_posefix_B_drop10}{mid_lpips}{0.030}{}{2}
\resultdef{vfionly/cbmnet_large_bsergb/jeep_posefix_B_drop10}{mid_mask_lpips}{0.036}{}{2}
\resultdef{vfionly/cbmnet_large_bsergb/jeep_posefix_B_drop10}{mid_mask_psnr}{29.90}{}{2}
\resultdef{vfionly/cbmnet_large_bsergb/jeep_posefix_B_drop10}{mid_mask_ssim}{0.863}{}{2}
\resultdef{vfionly/cbmnet_large_bsergb/jeep_posefix_B_drop10}{mid_psnr}{33.62}{}{2}
\resultdef{vfionly/cbmnet_large_bsergb/jeep_posefix_B_drop10}{mid_ssim}{0.907}{}{2}
\resultdef{vfionly/cbmnet_large_bsergb/jeep_posefix_B_drop10}{psnr}{33.67}{}{2}
\resultdef{vfionly/cbmnet_large_bsergb/jeep_posefix_B_drop10}{ssim}{0.906}{}{2}
\resultdef{vfionly/cbmnet_large_bsergb/jeep_posefix_C_drop10}{lpips}{0.035}{}{2}
\resultdef{vfionly/cbmnet_large_bsergb/jeep_posefix_C_drop10}{mask_lpips}{0.051}{}{2}
\resultdef{vfionly/cbmnet_large_bsergb/jeep_posefix_C_drop10}{mask_psnr}{28.85}{}{2}
\resultdef{vfionly/cbmnet_large_bsergb/jeep_posefix_C_drop10}{mask_ssim}{0.837}{}{2}
\resultdef{vfionly/cbmnet_large_bsergb/jeep_posefix_C_drop10}{mid_lpips}{0.039}{}{2}
\resultdef{vfionly/cbmnet_large_bsergb/jeep_posefix_C_drop10}{mid_mask_lpips}{0.059}{}{2}
\resultdef{vfionly/cbmnet_large_bsergb/jeep_posefix_C_drop10}{mid_mask_psnr}{28.62}{}{2}
\resultdef{vfionly/cbmnet_large_bsergb/jeep_posefix_C_drop10}{mid_mask_ssim}{0.830}{}{2}
\resultdef{vfionly/cbmnet_large_bsergb/jeep_posefix_C_drop10}{mid_psnr}{32.89}{}{2}
\resultdef{vfionly/cbmnet_large_bsergb/jeep_posefix_C_drop10}{mid_ssim}{0.901}{}{2}
\resultdef{vfionly/cbmnet_large_bsergb/jeep_posefix_C_drop10}{psnr}{32.97}{}{2}
\resultdef{vfionly/cbmnet_large_bsergb/jeep_posefix_C_drop10}{ssim}{0.901}{}{2}
\resultdef{vfionly/cbmnet_large_bsergb/jeep_posefix_D_drop10}{lpips}{0.046}{}{2}
\resultdef{vfionly/cbmnet_large_bsergb/jeep_posefix_D_drop10}{mask_lpips}{0.084}{}{2}
\resultdef{vfionly/cbmnet_large_bsergb/jeep_posefix_D_drop10}{mask_psnr}{26.97}{}{2}
\resultdef{vfionly/cbmnet_large_bsergb/jeep_posefix_D_drop10}{mask_ssim}{0.785}{}{2}
\resultdef{vfionly/cbmnet_large_bsergb/jeep_posefix_D_drop10}{mid_lpips}{0.049}{}{2}
\resultdef{vfionly/cbmnet_large_bsergb/jeep_posefix_D_drop10}{mid_mask_lpips}{0.094}{}{2}
\resultdef{vfionly/cbmnet_large_bsergb/jeep_posefix_D_drop10}{mid_mask_psnr}{26.45}{}{2}
\resultdef{vfionly/cbmnet_large_bsergb/jeep_posefix_D_drop10}{mid_mask_ssim}{0.772}{}{2}
\resultdef{vfionly/cbmnet_large_bsergb/jeep_posefix_D_drop10}{mid_psnr}{31.42}{}{2}
\resultdef{vfionly/cbmnet_large_bsergb/jeep_posefix_D_drop10}{mid_ssim}{0.891}{}{2}
\resultdef{vfionly/cbmnet_large_bsergb/jeep_posefix_D_drop10}{psnr}{31.46}{}{2}
\resultdef{vfionly/cbmnet_large_bsergb/jeep_posefix_D_drop10}{ssim}{0.887}{}{2}
\resultdef{vfionly/cbmnet_large_bsergb/sunflower_B_drop10}{lpips}{0.061}{}{2}
\resultdef{vfionly/cbmnet_large_bsergb/sunflower_B_drop10}{mask_lpips}{0.120}{}{2}
\resultdef{vfionly/cbmnet_large_bsergb/sunflower_B_drop10}{mask_psnr}{21.84}{}{2}
\resultdef{vfionly/cbmnet_large_bsergb/sunflower_B_drop10}{mask_ssim}{0.756}{}{2}
\resultdef{vfionly/cbmnet_large_bsergb/sunflower_B_drop10}{mid_lpips}{0.063}{}{2}
\resultdef{vfionly/cbmnet_large_bsergb/sunflower_B_drop10}{mid_mask_lpips}{0.124}{}{2}
\resultdef{vfionly/cbmnet_large_bsergb/sunflower_B_drop10}{mid_mask_psnr}{21.70}{}{2}
\resultdef{vfionly/cbmnet_large_bsergb/sunflower_B_drop10}{mid_mask_ssim}{0.753}{}{2}
\resultdef{vfionly/cbmnet_large_bsergb/sunflower_B_drop10}{mid_psnr}{29.18}{}{2}
\resultdef{vfionly/cbmnet_large_bsergb/sunflower_B_drop10}{mid_ssim}{0.893}{}{2}
\resultdef{vfionly/cbmnet_large_bsergb/sunflower_B_drop10}{psnr}{29.29}{}{2}
\resultdef{vfionly/cbmnet_large_bsergb/sunflower_B_drop10}{ssim}{0.892}{}{2}
\resultdef{vfionly/cbmnet_large_bsergb/sunflower_C_drop10}{lpips}{0.070}{}{2}
\resultdef{vfionly/cbmnet_large_bsergb/sunflower_C_drop10}{mask_lpips}{0.141}{}{2}
\resultdef{vfionly/cbmnet_large_bsergb/sunflower_C_drop10}{mask_psnr}{21.02}{}{2}
\resultdef{vfionly/cbmnet_large_bsergb/sunflower_C_drop10}{mask_ssim}{0.734}{}{2}
\resultdef{vfionly/cbmnet_large_bsergb/sunflower_C_drop10}{mid_lpips}{0.077}{}{2}
\resultdef{vfionly/cbmnet_large_bsergb/sunflower_C_drop10}{mid_mask_lpips}{0.156}{}{2}
\resultdef{vfionly/cbmnet_large_bsergb/sunflower_C_drop10}{mid_mask_psnr}{20.51}{}{2}
\resultdef{vfionly/cbmnet_large_bsergb/sunflower_C_drop10}{mid_mask_ssim}{0.723}{}{2}
\resultdef{vfionly/cbmnet_large_bsergb/sunflower_C_drop10}{mid_psnr}{27.97}{}{2}
\resultdef{vfionly/cbmnet_large_bsergb/sunflower_C_drop10}{mid_ssim}{0.883}{}{2}
\resultdef{vfionly/cbmnet_large_bsergb/sunflower_C_drop10}{psnr}{28.37}{}{2}
\resultdef{vfionly/cbmnet_large_bsergb/sunflower_C_drop10}{ssim}{0.885}{}{2}
\resultdef{vfionly/cbmnet_large_bsergb/sunflower_D_drop10}{lpips}{0.084}{}{2}
\resultdef{vfionly/cbmnet_large_bsergb/sunflower_D_drop10}{mask_lpips}{0.165}{}{2}
\resultdef{vfionly/cbmnet_large_bsergb/sunflower_D_drop10}{mask_psnr}{20.33}{}{2}
\resultdef{vfionly/cbmnet_large_bsergb/sunflower_D_drop10}{mask_ssim}{0.711}{}{2}
\resultdef{vfionly/cbmnet_large_bsergb/sunflower_D_drop10}{mid_lpips}{0.092}{}{2}
\resultdef{vfionly/cbmnet_large_bsergb/sunflower_D_drop10}{mid_mask_lpips}{0.179}{}{2}
\resultdef{vfionly/cbmnet_large_bsergb/sunflower_D_drop10}{mid_mask_psnr}{19.99}{}{2}
\resultdef{vfionly/cbmnet_large_bsergb/sunflower_D_drop10}{mid_mask_ssim}{0.706}{}{2}
\resultdef{vfionly/cbmnet_large_bsergb/sunflower_D_drop10}{mid_psnr}{26.86}{}{2}
\resultdef{vfionly/cbmnet_large_bsergb/sunflower_D_drop10}{mid_ssim}{0.871}{}{2}
\resultdef{vfionly/cbmnet_large_bsergb/sunflower_D_drop10}{psnr}{27.15}{}{2}
\resultdef{vfionly/cbmnet_large_bsergb/sunflower_D_drop10}{ssim}{0.869}{}{2}
\resultdef{vfionly/timelens/bird_B_drop10}{lpips}{0.018}{}{2}
\resultdef{vfionly/timelens/bird_B_drop10}{mask_lpips}{0.046}{}{2}
\resultdef{vfionly/timelens/bird_B_drop10}{mask_psnr}{29.69}{}{2}
\resultdef{vfionly/timelens/bird_B_drop10}{mask_ssim}{0.810}{}{2}
\resultdef{vfionly/timelens/bird_B_drop10}{mid_lpips}{0.019}{}{2}
\resultdef{vfionly/timelens/bird_B_drop10}{mid_mask_lpips}{0.050}{}{2}
\resultdef{vfionly/timelens/bird_B_drop10}{mid_mask_psnr}{29.57}{}{2}
\resultdef{vfionly/timelens/bird_B_drop10}{mid_mask_ssim}{0.809}{}{2}
\resultdef{vfionly/timelens/bird_B_drop10}{mid_psnr}{34.88}{}{2}
\resultdef{vfionly/timelens/bird_B_drop10}{mid_ssim}{0.901}{}{2}
\resultdef{vfionly/timelens/bird_B_drop10}{psnr}{34.91}{}{2}
\resultdef{vfionly/timelens/bird_B_drop10}{ssim}{0.900}{}{2}
\resultdef{vfionly/timelens/bird_C_drop10}{lpips}{0.029}{}{2}
\resultdef{vfionly/timelens/bird_C_drop10}{mask_lpips}{0.074}{}{2}
\resultdef{vfionly/timelens/bird_C_drop10}{mask_psnr}{27.15}{}{2}
\resultdef{vfionly/timelens/bird_C_drop10}{mask_ssim}{0.773}{}{2}
\resultdef{vfionly/timelens/bird_C_drop10}{mid_lpips}{0.030}{}{2}
\resultdef{vfionly/timelens/bird_C_drop10}{mid_mask_lpips}{0.081}{}{2}
\resultdef{vfionly/timelens/bird_C_drop10}{mid_mask_psnr}{26.75}{}{2}
\resultdef{vfionly/timelens/bird_C_drop10}{mid_mask_ssim}{0.775}{}{2}
\resultdef{vfionly/timelens/bird_C_drop10}{mid_psnr}{32.82}{}{2}
\resultdef{vfionly/timelens/bird_C_drop10}{mid_ssim}{0.890}{}{2}
\resultdef{vfionly/timelens/bird_C_drop10}{psnr}{32.97}{}{2}
\resultdef{vfionly/timelens/bird_C_drop10}{ssim}{0.889}{}{2}
\resultdef{vfionly/timelens/bird_D_drop10}{lpips}{0.056}{}{2}
\resultdef{vfionly/timelens/bird_D_drop10}{mask_lpips}{0.132}{}{2}
\resultdef{vfionly/timelens/bird_D_drop10}{mask_psnr}{23.92}{}{2}
\resultdef{vfionly/timelens/bird_D_drop10}{mask_ssim}{0.719}{}{2}
\resultdef{vfionly/timelens/bird_D_drop10}{mid_lpips}{0.056}{}{2}
\resultdef{vfionly/timelens/bird_D_drop10}{mid_mask_lpips}{0.134}{}{2}
\resultdef{vfionly/timelens/bird_D_drop10}{mid_mask_psnr}{23.56}{}{2}
\resultdef{vfionly/timelens/bird_D_drop10}{mid_mask_ssim}{0.728}{}{2}
\resultdef{vfionly/timelens/bird_D_drop10}{mid_psnr}{29.56}{}{2}
\resultdef{vfionly/timelens/bird_D_drop10}{mid_ssim}{0.868}{}{2}
\resultdef{vfionly/timelens/bird_D_drop10}{psnr}{29.76}{}{2}
\resultdef{vfionly/timelens/bird_D_drop10}{ssim}{0.864}{}{2}
\resultdef{vfionly/timelens/excavator_B_drop10}{lpips}{0.022}{}{2}
\resultdef{vfionly/timelens/excavator_B_drop10}{mask_lpips}{0.036}{}{2}
\resultdef{vfionly/timelens/excavator_B_drop10}{mask_psnr}{29.86}{}{2}
\resultdef{vfionly/timelens/excavator_B_drop10}{mask_ssim}{0.855}{}{2}
\resultdef{vfionly/timelens/excavator_B_drop10}{mid_lpips}{0.024}{}{2}
\resultdef{vfionly/timelens/excavator_B_drop10}{mid_mask_lpips}{0.040}{}{2}
\resultdef{vfionly/timelens/excavator_B_drop10}{mid_mask_psnr}{29.65}{}{2}
\resultdef{vfionly/timelens/excavator_B_drop10}{mid_mask_ssim}{0.851}{}{2}
\resultdef{vfionly/timelens/excavator_B_drop10}{mid_psnr}{33.78}{}{2}
\resultdef{vfionly/timelens/excavator_B_drop10}{mid_ssim}{0.919}{}{2}
\resultdef{vfionly/timelens/excavator_B_drop10}{psnr}{33.91}{}{2}
\resultdef{vfionly/timelens/excavator_B_drop10}{ssim}{0.919}{}{2}
\resultdef{vfionly/timelens/excavator_C_drop10}{lpips}{0.036}{}{2}
\resultdef{vfionly/timelens/excavator_C_drop10}{mask_lpips}{0.060}{}{2}
\resultdef{vfionly/timelens/excavator_C_drop10}{mask_psnr}{27.40}{}{2}
\resultdef{vfionly/timelens/excavator_C_drop10}{mask_ssim}{0.812}{}{2}
\resultdef{vfionly/timelens/excavator_C_drop10}{mid_lpips}{0.040}{}{2}
\resultdef{vfionly/timelens/excavator_C_drop10}{mid_mask_lpips}{0.068}{}{2}
\resultdef{vfionly/timelens/excavator_C_drop10}{mid_mask_psnr}{26.91}{}{2}
\resultdef{vfionly/timelens/excavator_C_drop10}{mid_mask_ssim}{0.805}{}{2}
\resultdef{vfionly/timelens/excavator_C_drop10}{mid_psnr}{31.36}{}{2}
\resultdef{vfionly/timelens/excavator_C_drop10}{mid_ssim}{0.903}{}{2}
\resultdef{vfionly/timelens/excavator_C_drop10}{psnr}{31.68}{}{2}
\resultdef{vfionly/timelens/excavator_C_drop10}{ssim}{0.905}{}{2}
\resultdef{vfionly/timelens/excavator_D_drop10}{lpips}{0.069}{}{2}
\resultdef{vfionly/timelens/excavator_D_drop10}{mask_lpips}{0.110}{}{2}
\resultdef{vfionly/timelens/excavator_D_drop10}{mask_psnr}{24.48}{}{2}
\resultdef{vfionly/timelens/excavator_D_drop10}{mask_ssim}{0.748}{}{2}
\resultdef{vfionly/timelens/excavator_D_drop10}{mid_lpips}{0.073}{}{2}
\resultdef{vfionly/timelens/excavator_D_drop10}{mid_mask_lpips}{0.118}{}{2}
\resultdef{vfionly/timelens/excavator_D_drop10}{mid_mask_psnr}{24.00}{}{2}
\resultdef{vfionly/timelens/excavator_D_drop10}{mid_mask_ssim}{0.739}{}{2}
\resultdef{vfionly/timelens/excavator_D_drop10}{mid_psnr}{27.89}{}{2}
\resultdef{vfionly/timelens/excavator_D_drop10}{mid_ssim}{0.869}{}{2}
\resultdef{vfionly/timelens/excavator_D_drop10}{psnr}{28.20}{}{2}
\resultdef{vfionly/timelens/excavator_D_drop10}{ssim}{0.872}{}{2}
\resultdef{vfionly/timelens/jeep_posefix_B_drop10}{lpips}{0.016}{}{2}
\resultdef{vfionly/timelens/jeep_posefix_B_drop10}{mask_lpips}{0.046}{}{2}
\resultdef{vfionly/timelens/jeep_posefix_B_drop10}{mask_psnr}{28.17}{}{2}
\resultdef{vfionly/timelens/jeep_posefix_B_drop10}{mask_ssim}{0.817}{}{2}
\resultdef{vfionly/timelens/jeep_posefix_B_drop10}{mid_lpips}{0.017}{}{2}
\resultdef{vfionly/timelens/jeep_posefix_B_drop10}{mid_mask_lpips}{0.051}{}{2}
\resultdef{vfionly/timelens/jeep_posefix_B_drop10}{mid_mask_psnr}{27.84}{}{2}
\resultdef{vfionly/timelens/jeep_posefix_B_drop10}{mid_mask_ssim}{0.808}{}{2}
\resultdef{vfionly/timelens/jeep_posefix_B_drop10}{mid_psnr}{32.43}{}{2}
\resultdef{vfionly/timelens/jeep_posefix_B_drop10}{mid_ssim}{0.893}{}{2}
\resultdef{vfionly/timelens/jeep_posefix_B_drop10}{psnr}{32.58}{}{2}
\resultdef{vfionly/timelens/jeep_posefix_B_drop10}{ssim}{0.893}{}{2}
\resultdef{vfionly/timelens/jeep_posefix_C_drop10}{lpips}{0.022}{}{2}
\resultdef{vfionly/timelens/jeep_posefix_C_drop10}{mask_lpips}{0.070}{}{2}
\resultdef{vfionly/timelens/jeep_posefix_C_drop10}{mask_psnr}{26.43}{}{2}
\resultdef{vfionly/timelens/jeep_posefix_C_drop10}{mask_ssim}{0.765}{}{2}
\resultdef{vfionly/timelens/jeep_posefix_C_drop10}{mid_lpips}{0.023}{}{2}
\resultdef{vfionly/timelens/jeep_posefix_C_drop10}{mid_mask_lpips}{0.072}{}{2}
\resultdef{vfionly/timelens/jeep_posefix_C_drop10}{mid_mask_psnr}{26.30}{}{2}
\resultdef{vfionly/timelens/jeep_posefix_C_drop10}{mid_mask_ssim}{0.764}{}{2}
\resultdef{vfionly/timelens/jeep_posefix_C_drop10}{mid_psnr}{31.24}{}{2}
\resultdef{vfionly/timelens/jeep_posefix_C_drop10}{mid_ssim}{0.883}{}{2}
\resultdef{vfionly/timelens/jeep_posefix_C_drop10}{psnr}{31.28}{}{2}
\resultdef{vfionly/timelens/jeep_posefix_C_drop10}{ssim}{0.883}{}{2}
\resultdef{vfionly/timelens/jeep_posefix_D_drop10}{lpips}{0.041}{}{2}
\resultdef{vfionly/timelens/jeep_posefix_D_drop10}{mask_lpips}{0.116}{}{2}
\resultdef{vfionly/timelens/jeep_posefix_D_drop10}{mask_psnr}{23.94}{}{2}
\resultdef{vfionly/timelens/jeep_posefix_D_drop10}{mask_ssim}{0.689}{}{2}
\resultdef{vfionly/timelens/jeep_posefix_D_drop10}{mid_lpips}{0.039}{}{2}
\resultdef{vfionly/timelens/jeep_posefix_D_drop10}{mid_mask_lpips}{0.105}{}{2}
\resultdef{vfionly/timelens/jeep_posefix_D_drop10}{mid_mask_psnr}{23.80}{}{2}
\resultdef{vfionly/timelens/jeep_posefix_D_drop10}{mid_mask_ssim}{0.692}{}{2}
\resultdef{vfionly/timelens/jeep_posefix_D_drop10}{mid_psnr}{29.11}{}{2}
\resultdef{vfionly/timelens/jeep_posefix_D_drop10}{mid_ssim}{0.862}{}{2}
\resultdef{vfionly/timelens/jeep_posefix_D_drop10}{psnr}{28.99}{}{2}
\resultdef{vfionly/timelens/jeep_posefix_D_drop10}{ssim}{0.858}{}{2}
\resultdef{vfionly/timelens/sunflower_B_drop10}{lpips}{0.024}{}{2}
\resultdef{vfionly/timelens/sunflower_B_drop10}{mask_lpips}{0.045}{}{2}
\resultdef{vfionly/timelens/sunflower_B_drop10}{mask_psnr}{25.52}{}{2}
\resultdef{vfionly/timelens/sunflower_B_drop10}{mask_ssim}{0.770}{}{2}
\resultdef{vfionly/timelens/sunflower_B_drop10}{mid_lpips}{0.026}{}{2}
\resultdef{vfionly/timelens/sunflower_B_drop10}{mid_mask_lpips}{0.049}{}{2}
\resultdef{vfionly/timelens/sunflower_B_drop10}{mid_mask_psnr}{25.04}{}{2}
\resultdef{vfionly/timelens/sunflower_B_drop10}{mid_mask_ssim}{0.763}{}{2}
\resultdef{vfionly/timelens/sunflower_B_drop10}{mid_psnr}{30.36}{}{2}
\resultdef{vfionly/timelens/sunflower_B_drop10}{mid_ssim}{0.884}{}{2}
\resultdef{vfionly/timelens/sunflower_B_drop10}{psnr}{30.61}{}{2}
\resultdef{vfionly/timelens/sunflower_B_drop10}{ssim}{0.885}{}{2}
\resultdef{vfionly/timelens/sunflower_C_drop10}{lpips}{0.041}{}{2}
\resultdef{vfionly/timelens/sunflower_C_drop10}{mask_lpips}{0.082}{}{2}
\resultdef{vfionly/timelens/sunflower_C_drop10}{mask_psnr}{22.59}{}{2}
\resultdef{vfionly/timelens/sunflower_C_drop10}{mask_ssim}{0.719}{}{2}
\resultdef{vfionly/timelens/sunflower_C_drop10}{mid_lpips}{0.048}{}{2}
\resultdef{vfionly/timelens/sunflower_C_drop10}{mid_mask_lpips}{0.100}{}{2}
\resultdef{vfionly/timelens/sunflower_C_drop10}{mid_mask_psnr}{21.44}{}{2}
\resultdef{vfionly/timelens/sunflower_C_drop10}{mid_mask_ssim}{0.704}{}{2}
\resultdef{vfionly/timelens/sunflower_C_drop10}{mid_psnr}{27.95}{}{2}
\resultdef{vfionly/timelens/sunflower_C_drop10}{mid_ssim}{0.870}{}{2}
\resultdef{vfionly/timelens/sunflower_C_drop10}{psnr}{28.50}{}{2}
\resultdef{vfionly/timelens/sunflower_C_drop10}{ssim}{0.871}{}{2}
\resultdef{vfionly/timelens/sunflower_D_drop10}{lpips}{0.069}{}{2}
\resultdef{vfionly/timelens/sunflower_D_drop10}{mask_lpips}{0.124}{}{2}
\resultdef{vfionly/timelens/sunflower_D_drop10}{mask_psnr}{21.18}{}{2}
\resultdef{vfionly/timelens/sunflower_D_drop10}{mask_ssim}{0.683}{}{2}
\resultdef{vfionly/timelens/sunflower_D_drop10}{mid_lpips}{0.074}{}{2}
\resultdef{vfionly/timelens/sunflower_D_drop10}{mid_mask_lpips}{0.142}{}{2}
\resultdef{vfionly/timelens/sunflower_D_drop10}{mid_mask_psnr}{20.08}{}{2}
\resultdef{vfionly/timelens/sunflower_D_drop10}{mid_mask_ssim}{0.672}{}{2}
\resultdef{vfionly/timelens/sunflower_D_drop10}{mid_psnr}{26.02}{}{2}
\resultdef{vfionly/timelens/sunflower_D_drop10}{mid_ssim}{0.847}{}{2}
\resultdef{vfionly/timelens/sunflower_D_drop10}{psnr}{26.34}{}{2}
\resultdef{vfionly/timelens/sunflower_D_drop10}{ssim}{0.843}{}{2}
\cmpdef{motA_bases_dddm}{\ensuremath{-}0.11}{0.08}{ok}
\cmpdef{motB_bases_dddm}{\ensuremath{+}0.58}{0.17}{ok}
\cmpdef{motB_bases_mlp}{\ensuremath{+}2.39}{0.27}{ok}
\cmpdef{motB_bases_dddm_obj}{\ensuremath{+}0.48}{0.13}{ok}
\cmpdef{motC_bases_dddm}{\ensuremath{+}0.02}{0.56}{ok}
\cmpdef{motC_stg_bases}{\ensuremath{+}1.30}{0.56}{ok}
\cmpdef{evC_robust_rgb}{\ensuremath{+}4.95}{0.56}{ok}
\cmpdef{evC_robust_rgb_obj}{\ensuremath{+}4.96}{0.21}{ok}
\cmpdef{evC_robust_rgb_mid}{\ensuremath{+}5.65}{0.55}{ok}
\cmpdef{evB_robust_rgb}{\ensuremath{+}2.19}{0.10}{ok}
\cmpdef{evA_robust_rgb}{\ensuremath{+}0.71}{0.19}{ok}
\cmpdef{evA_robust_rgb_obj}{\ensuremath{+}1.40}{0.13}{ok}
\cmpdef{evC_strict_robust_rgb}{\ensuremath{+}3.46}{0.56}{ok}
\cmpdef{evC_strict_full_rgb}{\ensuremath{+}3.80}{0.56}{ok}
\cmpdef{robust_mse_C}{\ensuremath{+}0.40}{0.05}{ok}
\cmpdef{robust_mse_C_lpips}{\ensuremath{-}0.009}{0.002}{ok}
\cmpdef{robust_mse_strict}{\ensuremath{+}1.34}{0.08}{ok}
\cmpdef{perevent_robust_full}{\ensuremath{-}0.09}{0.05}{fail}
\cmpdef{perevent_robust_strict}{\ensuremath{+}0.32}{0.10}{ok}
\cmpdef{perevent_robust_strict_obj}{\ensuremath{+}0.77}{0.10}{ok}
\cmpdef{full_robust_strict}{\ensuremath{+}0.34}{0.16}{ok}
\cmpdef{full_robust_strict_obj}{\ensuremath{+}0.77}{0.07}{ok}
\cmpdef{full_perevent_strict}{\ensuremath{+}0.02}{0.16}{ok}
\cmpdef{full_robust_full_obj}{\ensuremath{+}0.13}{0.08}{ok}
\cmpdef{full_robust_full}{\ensuremath{-}0.03}{0.05}{ok}
\cmpdef{w10_perevent}{\ensuremath{-}1.88}{0.35}{ok}
\cmpdef{tangent_catmull}{\ensuremath{-}0.20}{0.05}{lowseed}
\cmpdef{perevent_robust_fwl}{\ensuremath{+}0.015}{0.007}{ok}
\cmpdef{perevent_robust_fwl_obj}{\ensuremath{+}0.025}{0.013}{ok}
\cmpdef{perevent_rgb_fwl_obj}{\ensuremath{+}0.032}{0.021}{ok}
\cmpdef{perevent_rgb_fwl}{\ensuremath{+}0.033}{0.007}{ok}
\cmpdef{robust_rgb_fwl}{\ensuremath{+}0.018}{0.007}{ok}
\cmpdef{robust_rgb_fwl_obj}{\ensuremath{+}0.007}{0.021}{ok}
\cmpdef{B_chain_ed3dgsstyle}{\ensuremath{+}1.63}{0.56}{ok}
\cmpdef{B_robust_ed3dgsstyle}{\ensuremath{+}1.72}{0.56}{ok}
\cmpdef{excC_robust_rgb}{\ensuremath{+}5.59}{0.45}{ok}
\cmpdef{jeepC_robust_rgb}{\ensuremath{+}2.97}{0.11}{ok}
\cmpdef{sunC_robust_rgb}{\ensuremath{+}3.05}{0.25}{ok}
\cmpdef{excB_robust_rgb}{\ensuremath{+}1.77}{0.18}{ok}
\cmpdef{jeepB_robust_rgb}{\ensuremath{+}0.72}{0.23}{ok}
\cmpdef{excC_full_robust}{\ensuremath{-}0.10}{0.19}{ok}
\cmpdef{jeepC_full_robust}{\ensuremath{-}0.06}{0.11}{ok}
\cmpdef{excB_full_robust_lpips}{\ensuremath{+}0.013}{0.003}{ok}
\cmpdef{lnn_perevent_robust}{\ensuremath{-}0.057}{0.007}{ok}
\cmpdef{lnn_full_robust}{\ensuremath{-}0.062}{0.007}{ok}
\cmpdef{lnn_full_chain}{\ensuremath{-}0.005}{0.007}{ok}
\cmpdef{lnn_full_rgb}{\ensuremath{-}0.147}{0.019}{ok}
\cmpdef{lnn_robust_mse}{\ensuremath{-}0.024}{0.006}{ok}
\cmpdef{f1_full_robust}{\ensuremath{+}0.064}{0.008}{ok}
\cmpdef{fwl_full_robust}{\ensuremath{+}0.022}{0.007}{ok}
\cmpdef{fwl_full_rgb}{\ensuremath{+}0.040}{0.007}{ok}
\cmpdef{jeepB_full_robust_lpips}{\ensuremath{+}0.012}{0.003}{ok}
\cmpdef{excC_full_robust_lpips}{\ensuremath{+}0.013}{0.002}{ok}
\cmpdef{birdB_ours_ed3dgs_psnr}{\ensuremath{+}0.44}{1.06}{ok}
\cmpdef{birdB_ours_ed3dgs_lpips}{\ensuremath{-}0.013}{0.010}{ok}
\cmpdef{birdC_ours_ed3dgs_psnr}{\ensuremath{-}0.08}{0.21}{ok}
\cmpdef{birdC_ours_ed3dgs_lpips}{\ensuremath{-}0.008}{0.003}{ok}
\cmpdef{excavatorB_ours_ed3dgs_psnr}{\ensuremath{-}0.42}{0.41}{ok}
\cmpdef{excavatorB_ours_ed3dgs_lpips}{\ensuremath{-}0.008}{0.005}{ok}
\cmpdef{excavatorC_ours_ed3dgs_psnr}{\ensuremath{-}0.31}{0.19}{ok}
\cmpdef{excavatorC_ours_ed3dgs_lpips}{\ensuremath{-}0.009}{0.003}{ok}
\cmpdef{jeepB_ours_ed3dgs_psnr}{\ensuremath{+}0.32}{0.23}{ok}
\cmpdef{jeepB_ours_ed3dgs_lpips}{\ensuremath{-}0.025}{0.004}{ok}
\cmpdef{jeepC_ours_ed3dgs_psnr}{\ensuremath{-}0.20}{0.19}{ok}
\cmpdef{jeepC_ours_ed3dgs_lpips}{\ensuremath{-}0.016}{0.003}{ok}
\cmpdef{sunflowerB_ours_ed3dgs_psnr}{\ensuremath{+}3.80}{0.16}{ok}
\cmpdef{sunflowerB_ours_ed3dgs_lpips}{\ensuremath{-}0.047}{0.001}{ok}
\cmpdef{sunflowerC_ours_ed3dgs_psnr}{\ensuremath{+}3.09}{0.25}{ok}
\cmpdef{sunflowerC_ours_ed3dgs_lpips}{\ensuremath{-}0.055}{0.003}{ok}
\cmpdef{birdB_ours_edmcgs_psnr}{\ensuremath{+}1.30}{0.10}{ok}
\cmpdef{birdC_ours_edmcgs_psnr}{\ensuremath{+}1.64}{0.08}{ok}
\cmpdef{excavatorB_ours_edmcgs_psnr}{\ensuremath{+}1.97}{1.19}{ok}
\cmpdef{excavatorC_ours_edmcgs_psnr}{\ensuremath{+}2.29}{1.15}{ok}
\cmpdef{jeepB_ours_edmcgs_psnr}{\ensuremath{+}1.27}{0.63}{ok}
\cmpdef{jeepC_ours_edmcgs_psnr}{\ensuremath{+}1.85}{0.32}{ok}
\cmpdef{sunflowerB_ours_edmcgs_psnr}{\ensuremath{+}3.21}{1.14}{ok}
\cmpdef{sunflowerC_ours_edmcgs_psnr}{\ensuremath{+}2.76}{0.35}{ok}
\cmpdef{official_cal_vs_raw_birdC}{\ensuremath{+}1.58}{0.48}{ok}
\cmpdef{fwl_obj_full_robust}{\ensuremath{+}0.038}{0.016}{ok}
\cmpdef{official_raw_vs_cal_birdC}{\ensuremath{-}1.58}{0.48}{ok}
\cmpdef{official_frozen_vs_learned_birdB}{\ensuremath{-}0.03}{1.06}{ok}
\cmpdef{official_50k_vs_30k_birdB}{\ensuremath{-}0.66}{1.06}{ok}
\cmpdef{official_50k_vs_30k_excB}{\ensuremath{+}0.64}{0.41}{ok}
\cmpdef{official_50k_vs_30k_birdC}{\ensuremath{-}0.45}{0.72}{ok}
\cmpdef{official_ecm_vs_off_birdB}{\ensuremath{-}0.68}{1.06}{ok}
\cmpdef{official_ecm_vs_off_birdC}{\ensuremath{-}1.07}{1.07}{ok}
\cmpdef{official_frozen_vs_learned_excB}{\ensuremath{-}0.09}{0.41}{ok}
\cmpdef{official_vs_full_strict_birdC}{\ensuremath{+}0.20}{0.52}{fail}
\cmpdef{official_vs_full_strict_lnn_birdC}{?}{?}{missing}
\cmpdef{birdB_ours_ed3dgs}{\ensuremath{+}0.44}{1.06}{ok}
\cmpdef{excB_ours_ed3dgs}{\ensuremath{-}0.42}{0.41}{ok}
\cmpdef{jeepB_ours_ed3dgs}{\ensuremath{+}0.32}{0.23}{ok}
\cmpdef{birdB_ours_edmcgs}{\ensuremath{+}1.30}{0.10}{ok}
\cmpdef{app_shlEG_exc_lnn}{\ensuremath{-}0.003}{0.018}{ok}
\cmpdef{app_shlEG_jeep_lnn}{\ensuremath{+}0.003}{0.008}{fail}
\cmpdef{app_nH3_exc_lnn}{\ensuremath{+}0.005}{0.018}{fail}
\cmpdef{vbirth_vs_vseed_obj}{\ensuremath{+}0.09}{0.13}{ok}
\cmpdef{vbirth_vs_ctrl_obj}{\ensuremath{+}0.08}{0.13}{ok}
\cmpdef{capacity_vs_ctrl_tides_obj}{\ensuremath{+}0.16}{0.13}{fail}
\cmpdef{capacity_vs_ctrl_rgb_obj}{\ensuremath{+}0.26}{0.16}{fail}
\cmpdef{verify_vs_acceptall_tides_obj}{0.00}{0.15}{ok}
\cmpdef{verify_vs_acceptall_rgb_obj}{\ensuremath{+}0.08}{0.19}{ok}
\cmpdef{vmft_vs_mft_obj}{\ensuremath{-}0.05}{0.16}{ok}
\cmpdef{tan2_vs_cat4_w100}{\ensuremath{-}0.02}{0.17}{ok}
\cmpdef{tan1_vs_lin1_w100}{\ensuremath{-}0.02}{0.10}{ok}
\cmpdef{lutC_full_strict}{?}{?}{missing}
\cmpdef{lutC_full_strict_obj}{?}{?}{missing}
\cmpdef{rawsensor_chain_full}{?}{?}{missing}
\cmpdef{rawsensor_mse_full}{?}{?}{missing}
\cmpdef{lut_strict}{\ensuremath{+}0.57}{0.11}{ok}
\cmpdef{lut_strict_obj}{\ensuremath{+}0.26}{0.12}{ok}
\cmpdef{lut_full}{\ensuremath{+}0.26}{0.25}{ok}
\cmpdef{selfcal_vs_fixed}{\ensuremath{+}0.10}{0.09}{ok}
\cmpdef{badcal_learned_vs_fixed}{?}{?}{missing}
\cmpdef{scene_vs_frames_sensor}{\ensuremath{-}0.05}{0.09}{fail}
\cmpdef{evD_robust_rgb}{\ensuremath{+}7.38}{0.28}{ok}
\cmpdef{mfverify_vs_mft_C}{?}{?}{missing}
\cmpdef{vggtprop_vs_seed_C}{?}{?}{missing}
\cmpdef{tangent_full_strict}{\ensuremath{-}0.09}{0.15}{ok}
\cmpdef{app_shlocal_C_robust}{\ensuremath{+}0.09}{0.05}{ok}
\cmpdef{heldout_bird_replay}{\ensuremath{+}0.042}{0.003}{ok}
\cmpdef{heldout_bird_ed3dgs}{\ensuremath{+}0.064}{0.009}{ok}
\cmpdef{heldout_bird_4dgs}{\ensuremath{+}0.139}{0.003}{lowseed}
\cmpdef{heldout_bird_rgb}{\ensuremath{+}0.199}{0.008}{ok}
\cmpdef{heldout_bird_lr}{\ensuremath{-}0.022}{0.005}{fail}
\cmpdef{heldout_excavator_replay}{\ensuremath{-}0.058}{0.009}{ok}
\cmpdef{heldout_excavator_ed3dgs}{\ensuremath{+}0.041}{0.010}{ok}
\cmpdef{heldout_excavator_4dgs}{\ensuremath{+}0.131}{0.009}{lowseed}
\cmpdef{heldout_excavator_rgb}{\ensuremath{+}0.209}{0.026}{ok}
\cmpdef{heldout_excavator_lr}{\ensuremath{-}0.002}{0.010}{ok}
\cmpdef{heldout_jeep_posefix_replay}{\ensuremath{+}0.004}{0.002}{fail}
\cmpdef{heldout_jeep_posefix_ed3dgs}{\ensuremath{+}0.036}{0.005}{ok}
\cmpdef{heldout_jeep_posefix_4dgs}{\ensuremath{+}0.085}{0.002}{lowseed}
\cmpdef{heldout_jeep_posefix_rgb}{\ensuremath{+}0.253}{0.032}{ok}
\cmpdef{heldout_jeep_posefix_lr}{\ensuremath{-}0.015}{0.002}{fail}
\cmpdef{heldout_sunflower_replay}{\ensuremath{+}0.017}{0.002}{ok}
\cmpdef{heldout_sunflower_ed3dgs}{\ensuremath{+}0.055}{0.008}{ok}
\cmpdef{heldout_sunflower_4dgs}{\ensuremath{+}0.051}{0.002}{lowseed}
\cmpdef{heldout_sunflower_rgb}{\ensuremath{+}0.071}{0.006}{ok}
\cmpdef{heldout_sunflower_lr}{\ensuremath{-}0.009}{0.002}{fail}
\cmpdef{horizon_bird_h10}{\ensuremath{+}0.034}{0.004}{ok}
\cmpdef{horizon_bird_h25}{\ensuremath{+}0.154}{0.005}{ok}
\cmpdef{horizon_bird_h50}{\ensuremath{+}0.240}{0.002}{ok}
\cmpdef{horizon_excavator_h10}{?}{?}{missing}
\cmpdef{horizon_excavator_h25}{?}{?}{missing}
\cmpdef{horizon_excavator_h50}{\ensuremath{+}0.309}{0.012}{ok}
\cmpdef{horizon_jeep_posefix_h10}{?}{?}{missing}
\cmpdef{horizon_jeep_posefix_h25}{?}{?}{missing}
\cmpdef{horizon_jeep_posefix_h50}{\ensuremath{+}0.239}{0.005}{ok}
\cmpdef{horizon_sunflower_h10}{?}{?}{missing}
\cmpdef{horizon_sunflower_h25}{?}{?}{missing}
\cmpdef{horizon_sunflower_h50}{\ensuremath{+}0.346}{0.003}{ok}
\cmpdef{main_bird_psnr}{\ensuremath{+}1.91}{0.52}{ok}
\cmpdef{mainD_bird_psnr}{\ensuremath{+}0.75}{?}{lowseed}
\cmpdef{main_bird_ssim}{\ensuremath{+}0.007}{0.001}{ok}
\cmpdef{mainD_bird_ssim}{\ensuremath{+}0.005}{?}{lowseed}
\cmpdef{main_bird_lpips}{\ensuremath{-}0.027}{0.005}{ok}
\cmpdef{mainD_bird_lpips}{\ensuremath{-}0.019}{?}{lowseed}
\cmpdef{main_bird_mask_psnr}{\ensuremath{+}2.03}{0.63}{ok}
\cmpdef{mainD_bird_mask_psnr}{\ensuremath{+}0.66}{?}{lowseed}
\cmpdef{main_bird_mask_ssim}{\ensuremath{+}0.013}{0.006}{fail}
\cmpdef{mainD_bird_mask_ssim}{\ensuremath{+}0.004}{?}{lowseed}
\cmpdef{main_bird_mask_lpips}{\ensuremath{-}0.079}{0.013}{ok}
\cmpdef{mainD_bird_mask_lpips}{\ensuremath{-}0.045}{?}{lowseed}
\cmpdef{poseref_bird_psnr}{\ensuremath{+}1.33}{0.78}{ok}
\cmpdef{allev_bird_psnr}{\ensuremath{+}0.71}{0.21}{ok}
\cmpdef{poseref_bird_mask_psnr}{\ensuremath{+}2.34}{1.06}{ok}
\cmpdef{allev_bird_mask_psnr}{\ensuremath{+}1.20}{0.29}{ok}
\cmpdef{poseref_bird_lpips}{\ensuremath{-}0.017}{0.005}{ok}
\cmpdef{allev_bird_lpips}{\ensuremath{-}0.015}{0.003}{ok}
\cmpdef{allevF_bird_psnr}{\ensuremath{+}0.60}{0.21}{lowseed}
\cmpdef{allevF_bird_mask_psnr}{\ensuremath{+}0.85}{0.29}{lowseed}
\cmpdef{allevF_bird_lpips}{\ensuremath{-}0.015}{0.003}{lowseed}
\cmpdef{ev_rgb_bird_B}{\ensuremath{+}1.35}{0.24}{ok}
\cmpdef{fps_bird_B}{\ensuremath{+}0.92}{0.13}{ok}
\cmpdef{ev_rgb_bird_C}{\ensuremath{+}4.59}{0.24}{ok}
\cmpdef{fps_bird_C}{\ensuremath{+}1.91}{0.52}{ok}
\cmpdef{ev_rgb_bird_D}{\ensuremath{+}7.03}{0.23}{lowseed}
\cmpdef{fps_bird_D}{\ensuremath{+}0.75}{?}{lowseed}
\cmpdef{vfi_tl_bird_psnr}{\ensuremath{+}0.71}{0.46}{ok}
\cmpdef{vfi_tl_bird_mask_psnr}{\ensuremath{+}2.00}{0.85}{ok}
\cmpdef{vfi_cbm_bird_psnr}{\ensuremath{+}1.10}{0.04}{ok}
\cmpdef{vfi_cbm_bird_mask_psnr}{\ensuremath{+}2.92}{0.06}{ok}
\cmpdef{vfi_tl_ev_rgb_bird_psnr}{\ensuremath{+}0.38}{0.07}{lowseed}
\cmpdef{vfi_tl_bird_vs_novfi_psnr}{\ensuremath{+}0.22}{0.10}{ok}
\cmpdef{vfi_tl_ev_rgb_bird_mask_psnr}{\ensuremath{+}0.74}{0.04}{lowseed}
\cmpdef{vfi_tl_bird_vs_novfi_mask_psnr}{\ensuremath{+}0.95}{0.20}{ok}
\cmpdef{main_excavator_psnr}{\ensuremath{+}1.94}{0.77}{ok}
\cmpdef{mainD_excavator_psnr}{\ensuremath{+}2.22}{0.03}{lowseed}
\cmpdef{main_excavator_ssim}{\ensuremath{+}0.013}{0.004}{fail}
\cmpdef{mainD_excavator_ssim}{\ensuremath{+}0.016}{0.002}{lowseed}
\cmpdef{main_excavator_lpips}{\ensuremath{-}0.040}{0.011}{ok}
\cmpdef{mainD_excavator_lpips}{\ensuremath{-}0.044}{0.003}{lowseed}
\cmpdef{main_excavator_mask_psnr}{\ensuremath{+}1.58}{0.83}{ok}
\cmpdef{mainD_excavator_mask_psnr}{\ensuremath{+}1.90}{0.02}{lowseed}
\cmpdef{main_excavator_mask_ssim}{\ensuremath{+}0.031}{0.011}{fail}
\cmpdef{mainD_excavator_mask_ssim}{\ensuremath{+}0.034}{0.002}{lowseed}
\cmpdef{main_excavator_mask_lpips}{\ensuremath{-}0.060}{0.015}{ok}
\cmpdef{mainD_excavator_mask_lpips}{\ensuremath{-}0.058}{0.003}{lowseed}
\cmpdef{poseref_excavator_psnr}{\ensuremath{+}0.86}{0.11}{ok}
\cmpdef{allev_excavator_psnr}{\ensuremath{+}0.36}{0.08}{ok}
\cmpdef{poseref_excavator_mask_psnr}{\ensuremath{+}0.88}{0.09}{ok}
\cmpdef{allev_excavator_mask_psnr}{\ensuremath{+}0.57}{0.05}{ok}
\cmpdef{poseref_excavator_lpips}{\ensuremath{-}0.008}{0.002}{ok}
\cmpdef{allev_excavator_lpips}{\ensuremath{-}0.005}{0.003}{ok}
\cmpdef{allevF_excavator_psnr}{\ensuremath{+}0.82}{0.08}{lowseed}
\cmpdef{allevF_excavator_mask_psnr}{\ensuremath{+}0.75}{0.05}{lowseed}
\cmpdef{allevF_excavator_lpips}{\ensuremath{-}0.020}{0.003}{lowseed}
\cmpdef{ev_rgb_excavator_B}{\ensuremath{+}0.68}{0.18}{ok}
\cmpdef{fps_excavator_B}{\ensuremath{+}0.68}{0.15}{ok}
\cmpdef{ev_rgb_excavator_C}{\ensuremath{+}3.91}{0.50}{ok}
\cmpdef{fps_excavator_C}{\ensuremath{+}1.94}{0.77}{ok}
\cmpdef{ev_rgb_excavator_D}{\ensuremath{+}7.27}{0.43}{ok}
\cmpdef{fps_excavator_D}{\ensuremath{+}2.22}{0.03}{lowseed}
\cmpdef{vfi_tl_excavator_psnr}{\ensuremath{+}0.34}{0.05}{ok}
\cmpdef{vfi_tl_excavator_mask_psnr}{\ensuremath{+}1.05}{0.12}{ok}
\cmpdef{vfi_cbm_excavator_psnr}{\ensuremath{+}0.32}{0.33}{ok}
\cmpdef{vfi_cbm_excavator_mask_psnr}{\ensuremath{+}0.98}{0.48}{ok}
\cmpdef{vfi_tl_ev_rgb_excavator_psnr}{\ensuremath{+}0.05}{0.05}{lowseed}
\cmpdef{vfi_tl_excavator_vs_novfi_psnr}{\ensuremath{+}0.76}{0.07}{ok}
\cmpdef{vfi_tl_ev_rgb_excavator_mask_psnr}{\ensuremath{+}0.27}{0.08}{lowseed}
\cmpdef{vfi_tl_excavator_vs_novfi_mask_psnr}{\ensuremath{+}1.27}{0.08}{ok}
\cmpdef{main_jeep_psnr}{\ensuremath{+}1.07}{0.06}{ok}
\cmpdef{mainD_jeep_psnr}{\ensuremath{+}1.64}{?}{lowseed}
\cmpdef{main_jeep_ssim}{\ensuremath{+}0.011}{0.001}{fail}
\cmpdef{mainD_jeep_ssim}{\ensuremath{+}0.017}{?}{lowseed}
\cmpdef{main_jeep_lpips}{\ensuremath{-}0.019}{0.001}{ok}
\cmpdef{mainD_jeep_lpips}{\ensuremath{-}0.036}{?}{lowseed}
\cmpdef{main_jeep_mask_psnr}{\ensuremath{+}1.00}{0.11}{ok}
\cmpdef{mainD_jeep_mask_psnr}{\ensuremath{+}0.86}{?}{lowseed}
\cmpdef{main_jeep_mask_ssim}{\ensuremath{+}0.039}{0.004}{ok}
\cmpdef{mainD_jeep_mask_ssim}{\ensuremath{+}0.028}{?}{lowseed}
\cmpdef{main_jeep_mask_lpips}{\ensuremath{-}0.060}{0.003}{ok}
\cmpdef{mainD_jeep_mask_lpips}{\ensuremath{-}0.078}{?}{lowseed}
\cmpdef{poseref_jeep_psnr}{\ensuremath{+}0.05}{0.08}{ok}
\cmpdef{allev_jeep_psnr}{\ensuremath{+}0.03}{0.08}{ok}
\cmpdef{poseref_jeep_mask_psnr}{\ensuremath{+}0.12}{0.13}{ok}
\cmpdef{allev_jeep_mask_psnr}{\ensuremath{+}0.17}{0.32}{ok}
\cmpdef{poseref_jeep_lpips}{\ensuremath{-}0.007}{0.001}{ok}
\cmpdef{allev_jeep_lpips}{\ensuremath{-}0.007}{0.005}{ok}
\cmpdef{allevF_jeep_psnr}{\ensuremath{+}0.09}{0.08}{lowseed}
\cmpdef{allevF_jeep_mask_psnr}{\ensuremath{+}0.17}{0.32}{lowseed}
\cmpdef{allevF_jeep_lpips}{\ensuremath{-}0.011}{0.005}{lowseed}
\cmpdef{ev_rgb_jeep_B}{\ensuremath{-}0.46}{0.17}{ok}
\cmpdef{fps_jeep_B}{\ensuremath{-}0.04}{0.06}{ok}
\cmpdef{ev_rgb_jeep_C}{\ensuremath{+}3.07}{0.29}{ok}
\cmpdef{fps_jeep_C}{\ensuremath{+}1.07}{0.06}{fail}
\cmpdef{ev_rgb_jeep_D}{\ensuremath{+}6.53}{0.10}{lowseed}
\cmpdef{fps_jeep_D}{\ensuremath{+}1.64}{?}{lowseed}
\cmpdef{vfi_tl_jeep_psnr}{\ensuremath{-}0.01}{0.02}{lowseed}
\cmpdef{vfi_tl_jeep_mask_psnr}{\ensuremath{-}0.14}{0.04}{lowseed}
\cmpdef{vfi_cbm_jeep_psnr}{\ensuremath{-}0.16}{0.03}{lowseed}
\cmpdef{vfi_cbm_jeep_mask_psnr}{\ensuremath{-}0.20}{0.04}{lowseed}
\cmpdef{vfi_tl_ev_rgb_jeep_psnr}{\ensuremath{+}0.09}{0.02}{lowseed}
\cmpdef{vfi_tl_jeep_vs_novfi_psnr}{\ensuremath{-}0.27}{0.03}{ok}
\cmpdef{vfi_tl_ev_rgb_jeep_mask_psnr}{\ensuremath{-}0.08}{0.04}{lowseed}
\cmpdef{vfi_tl_jeep_vs_novfi_mask_psnr}{\ensuremath{+}0.42}{0.09}{ok}
\cmpdef{main_sunflower_psnr}{\ensuremath{+}3.70}{0.04}{ok}
\cmpdef{mainD_sunflower_psnr}{\ensuremath{+}1.30}{0.00}{lowseed}
\cmpdef{main_sunflower_ssim}{\ensuremath{+}0.022}{0.001}{ok}
\cmpdef{mainD_sunflower_ssim}{\ensuremath{+}0.015}{0.001}{lowseed}
\cmpdef{main_sunflower_lpips}{\ensuremath{-}0.070}{0.002}{ok}
\cmpdef{mainD_sunflower_lpips}{\ensuremath{-}0.029}{0.002}{lowseed}
\cmpdef{main_sunflower_mask_psnr}{\ensuremath{+}5.09}{0.11}{ok}
\cmpdef{mainD_sunflower_mask_psnr}{\ensuremath{+}0.59}{0.02}{lowseed}
\cmpdef{main_sunflower_mask_ssim}{\ensuremath{+}0.106}{0.004}{ok}
\cmpdef{mainD_sunflower_mask_ssim}{\ensuremath{+}0.023}{0.003}{lowseed}
\cmpdef{main_sunflower_mask_lpips}{\ensuremath{-}0.139}{0.004}{ok}
\cmpdef{mainD_sunflower_mask_lpips}{\ensuremath{-}0.032}{0.002}{lowseed}
\cmpdef{poseref_sunflower_psnr}{\ensuremath{+}3.19}{0.15}{ok}
\cmpdef{allev_sunflower_psnr}{\ensuremath{+}3.28}{0.33}{ok}
\cmpdef{poseref_sunflower_mask_psnr}{\ensuremath{+}4.48}{0.36}{ok}
\cmpdef{allev_sunflower_mask_psnr}{\ensuremath{+}4.66}{0.67}{ok}
\cmpdef{poseref_sunflower_lpips}{\ensuremath{-}0.057}{0.002}{ok}
\cmpdef{allev_sunflower_lpips}{\ensuremath{-}0.056}{0.004}{ok}
\cmpdef{allevF_sunflower_psnr}{\ensuremath{+}3.73}{0.13}{lowseed}
\cmpdef{allevF_sunflower_mask_psnr}{\ensuremath{+}5.63}{0.10}{lowseed}
\cmpdef{allevF_sunflower_lpips}{\ensuremath{-}0.063}{0.003}{lowseed}
\cmpdef{ev_rgb_sunflower_B}{\ensuremath{+}1.26}{0.12}{ok}
\cmpdef{fps_sunflower_B}{\ensuremath{+}3.90}{0.10}{ok}
\cmpdef{ev_rgb_sunflower_C}{\ensuremath{+}3.31}{0.05}{ok}
\cmpdef{fps_sunflower_C}{\ensuremath{+}3.70}{0.04}{ok}
\cmpdef{ev_rgb_sunflower_D}{\ensuremath{+}2.49}{0.27}{ok}
\cmpdef{fps_sunflower_D}{\ensuremath{+}1.30}{0.00}{lowseed}
\cmpdef{vfi_tl_sunflower_psnr}{\ensuremath{+}1.36}{0.02}{ok}
\cmpdef{vfi_tl_sunflower_mask_psnr}{\ensuremath{+}2.50}{0.03}{ok}
\cmpdef{vfi_cbm_sunflower_psnr}{\ensuremath{+}0.96}{0.01}{ok}
\cmpdef{vfi_cbm_sunflower_mask_psnr}{\ensuremath{+}1.63}{0.03}{ok}
\cmpdef{vfi_tl_ev_rgb_sunflower_psnr}{\ensuremath{+}0.06}{0.02}{lowseed}
\cmpdef{vfi_tl_sunflower_vs_novfi_psnr}{\ensuremath{-}0.58}{0.10}{ok}
\cmpdef{vfi_tl_ev_rgb_sunflower_mask_psnr}{\ensuremath{+}0.31}{0.03}{lowseed}
\cmpdef{vfi_tl_sunflower_vs_novfi_mask_psnr}{\ensuremath{-}0.73}{0.25}{ok}
\cmpdef{rig_roll_psnr_ed3dgs}{\ensuremath{+}1.63}{?}{lowseed}
\cmpdef{rig_roll_psnr_def3dgs}{\ensuremath{+}3.29}{?}{lowseed}
\cmpdef{rig_roll_ssim_ed3dgs}{\ensuremath{+}0.012}{?}{lowseed}
\cmpdef{rig_roll_ssim_def3dgs}{\ensuremath{+}0.014}{?}{lowseed}
\cmpdef{rig_roll_lpips_ed3dgs}{\ensuremath{-}0.028}{?}{lowseed}
\cmpdef{rig_roll_lpips_def3dgs}{\ensuremath{-}0.012}{?}{lowseed}
\cmpdef{rig_roll_mask_psnr_ed3dgs}{\ensuremath{+}1.73}{?}{lowseed}
\cmpdef{rig_roll_mask_psnr_def3dgs}{\ensuremath{+}3.54}{?}{lowseed}
\cmpdef{rig_roll_mask_ssim_ed3dgs}{\ensuremath{+}0.042}{?}{lowseed}
\cmpdef{rig_roll_mask_ssim_def3dgs}{\ensuremath{+}0.054}{?}{lowseed}
\cmpdef{rig_roll_mask_lpips_ed3dgs}{\ensuremath{-}0.047}{?}{lowseed}
\cmpdef{rig_roll_mask_lpips_def3dgs}{\ensuremath{-}0.019}{?}{lowseed}
\cmpdef{rig_roll_psnr_rgbonly}{\ensuremath{+}6.33}{?}{lowseed}
\cmpdef{rig_k21_psnr_ed3dgs}{\ensuremath{+}1.08}{?}{lowseed}
\cmpdef{rig_k21_psnr_def3dgs}{\ensuremath{+}3.93}{?}{lowseed}
\cmpdef{rig_k21_ssim_ed3dgs}{\ensuremath{+}0.005}{?}{lowseed}
\cmpdef{rig_k21_ssim_def3dgs}{\ensuremath{+}0.013}{?}{lowseed}
\cmpdef{rig_k21_lpips_ed3dgs}{\ensuremath{-}0.013}{?}{lowseed}
\cmpdef{rig_k21_lpips_def3dgs}{\ensuremath{-}0.015}{?}{lowseed}
\cmpdef{rig_k21_mask_psnr_ed3dgs}{\ensuremath{+}1.24}{?}{lowseed}
\cmpdef{rig_k21_mask_psnr_def3dgs}{\ensuremath{+}4.40}{?}{lowseed}
\cmpdef{rig_k21_mask_ssim_ed3dgs}{\ensuremath{+}0.029}{?}{lowseed}
\cmpdef{rig_k21_mask_ssim_def3dgs}{\ensuremath{+}0.087}{?}{lowseed}
\cmpdef{rig_k21_mask_lpips_ed3dgs}{\ensuremath{-}0.046}{?}{lowseed}
\cmpdef{rig_k21_mask_lpips_def3dgs}{\ensuremath{-}0.053}{?}{lowseed}
\cmpdef{rig_k21_psnr_rgbonly}{\ensuremath{+}4.66}{?}{lowseed}
\cmpdef{rig_dt64b_psnr_ed3dgs}{\ensuremath{+}2.60}{?}{lowseed}
\cmpdef{rig_dt64b_psnr_def3dgs}{\ensuremath{+}2.29}{?}{lowseed}
\cmpdef{rig_dt64b_ssim_ed3dgs}{\ensuremath{+}0.006}{?}{lowseed}
\cmpdef{rig_dt64b_ssim_def3dgs}{\ensuremath{+}0.002}{?}{lowseed}
\cmpdef{rig_dt64b_lpips_ed3dgs}{\ensuremath{-}0.020}{?}{lowseed}
\cmpdef{rig_dt64b_lpips_def3dgs}{\ensuremath{-}0.007}{?}{lowseed}
\cmpdef{rig_dt64b_mask_psnr_ed3dgs}{\ensuremath{+}3.17}{?}{lowseed}
\cmpdef{rig_dt64b_mask_psnr_def3dgs}{\ensuremath{+}2.91}{?}{lowseed}
\cmpdef{rig_dt64b_mask_ssim_ed3dgs}{\ensuremath{+}0.069}{?}{lowseed}
\cmpdef{rig_dt64b_mask_ssim_def3dgs}{\ensuremath{+}0.033}{?}{lowseed}
\cmpdef{rig_dt64b_mask_lpips_ed3dgs}{\ensuremath{-}0.087}{?}{lowseed}
\cmpdef{rig_dt64b_mask_lpips_def3dgs}{\ensuremath{-}0.039}{?}{lowseed}
\cmpdef{rig_dt64b_psnr_rgbonly}{\ensuremath{+}5.27}{?}{lowseed}
\cmpdef{rig_w61_psnr_ed3dgs}{\ensuremath{+}3.63}{?}{lowseed}
\cmpdef{rig_w61_psnr_def3dgs}{\ensuremath{+}1.28}{?}{lowseed}
\cmpdef{rig_w61_ssim_ed3dgs}{\ensuremath{+}0.025}{?}{lowseed}
\cmpdef{rig_w61_ssim_def3dgs}{\ensuremath{+}0.007}{?}{lowseed}
\cmpdef{rig_w61_lpips_ed3dgs}{\ensuremath{-}0.033}{?}{lowseed}
\cmpdef{rig_w61_lpips_def3dgs}{\ensuremath{-}0.005}{?}{lowseed}
\cmpdef{rig_w61_mask_psnr_ed3dgs}{\ensuremath{+}3.56}{?}{lowseed}
\cmpdef{rig_w61_mask_psnr_def3dgs}{\ensuremath{+}1.66}{?}{lowseed}
\cmpdef{rig_w61_mask_ssim_ed3dgs}{\ensuremath{+}0.053}{?}{lowseed}
\cmpdef{rig_w61_mask_ssim_def3dgs}{\ensuremath{+}0.017}{?}{lowseed}
\cmpdef{rig_w61_mask_lpips_ed3dgs}{\ensuremath{-}0.054}{?}{lowseed}
\cmpdef{rig_w61_mask_lpips_def3dgs}{\ensuremath{-}0.009}{?}{lowseed}
\cmpdef{rig_w61_psnr_rgbonly}{\ensuremath{+}4.85}{?}{lowseed}
\cmpdef{rig_w16_psnr_ed3dgs}{\ensuremath{+}1.43}{?}{lowseed}
\cmpdef{rig_w16_psnr_def3dgs}{\ensuremath{+}1.52}{?}{lowseed}
\cmpdef{rig_w16_ssim_ed3dgs}{\ensuremath{+}0.007}{?}{lowseed}
\cmpdef{rig_w16_ssim_def3dgs}{\ensuremath{+}0.007}{?}{lowseed}
\cmpdef{rig_w16_lpips_ed3dgs}{\ensuremath{-}0.017}{?}{lowseed}
\cmpdef{rig_w16_lpips_def3dgs}{\ensuremath{-}0.004}{?}{lowseed}
\cmpdef{rig_w16_mask_psnr_ed3dgs}{\ensuremath{+}2.37}{?}{lowseed}
\cmpdef{rig_w16_mask_psnr_def3dgs}{\ensuremath{+}2.33}{?}{lowseed}
\cmpdef{rig_w16_mask_ssim_ed3dgs}{\ensuremath{+}0.043}{?}{lowseed}
\cmpdef{rig_w16_mask_ssim_def3dgs}{\ensuremath{+}0.046}{?}{lowseed}
\cmpdef{rig_w16_mask_lpips_ed3dgs}{\ensuremath{-}0.038}{?}{lowseed}
\cmpdef{rig_w16_mask_lpips_def3dgs}{\ensuremath{-}0.008}{?}{lowseed}
\cmpdef{rig_w16_psnr_rgbonly}{\ensuremath{+}4.74}{?}{lowseed}
\cmpdef{rig_fb16_psnr_ed3dgs}{\ensuremath{+}3.53}{?}{lowseed}
\cmpdef{rig_fb16_psnr_def3dgs}{\ensuremath{+}3.88}{?}{lowseed}
\cmpdef{rig_fb16_ssim_ed3dgs}{\ensuremath{+}0.031}{?}{lowseed}
\cmpdef{rig_fb16_ssim_def3dgs}{\ensuremath{+}0.028}{?}{lowseed}
\cmpdef{rig_fb16_lpips_ed3dgs}{\ensuremath{-}0.064}{?}{lowseed}
\cmpdef{rig_fb16_lpips_def3dgs}{\ensuremath{-}0.028}{?}{lowseed}
\cmpdef{rig_fb16_mask_psnr_ed3dgs}{\ensuremath{+}4.31}{?}{lowseed}
\cmpdef{rig_fb16_mask_psnr_def3dgs}{\ensuremath{+}4.68}{?}{lowseed}
\cmpdef{rig_fb16_mask_ssim_ed3dgs}{\ensuremath{+}0.101}{?}{lowseed}
\cmpdef{rig_fb16_mask_ssim_def3dgs}{\ensuremath{+}0.088}{?}{lowseed}
\cmpdef{rig_fb16_mask_lpips_ed3dgs}{\ensuremath{-}0.099}{?}{lowseed}
\cmpdef{rig_fb16_mask_lpips_def3dgs}{\ensuremath{-}0.034}{?}{lowseed}
\cmpdef{rig_fb16_psnr_rgbonly}{\ensuremath{+}7.38}{?}{lowseed}
\cmpdef{rig_roll_selfcal_psnr}{?}{?}{missing}
\cmpdef{rig_roll_selfcal_mask_psnr}{?}{?}{missing}
\cmpdef{rig_k21_selfcal_psnr}{?}{?}{missing}
\cmpdef{rig_k21_selfcal_mask_psnr}{?}{?}{missing}
\cmpdef{rig_dt64b_selfcal_psnr}{?}{?}{missing}
\cmpdef{rig_dt64b_selfcal_mask_psnr}{?}{?}{missing}
\cmpdef{rig_w61_selfcal_psnr}{?}{?}{missing}
\cmpdef{rig_w61_selfcal_mask_psnr}{?}{?}{missing}
\cmpdef{rig_w16_selfcal_psnr}{?}{?}{missing}
\cmpdef{rig_w16_selfcal_mask_psnr}{?}{?}{missing}
\cmpdef{rig_fb16_selfcal_psnr}{?}{?}{missing}
\cmpdef{rig_fb16_selfcal_mask_psnr}{?}{?}{missing}
\cmpdef{rig_r3_selfcal_psnr}{\ensuremath{-}0.25}{0.05}{lowseed}
\cmpdef{rig_r3_selfcal_mask_psnr}{\ensuremath{-}0.26}{0.05}{lowseed}
\cmpdef{rig_r3_raw_psnr}{\ensuremath{+}0.62}{?}{lowseed}
\cmpdef{rig_r3_raw_ssim}{\ensuremath{+}0.003}{?}{lowseed}
\cmpdef{rig_r3_raw_lpips}{\ensuremath{-}0.002}{?}{lowseed}
\cmpdef{rig_r3_raw_mask_psnr}{\ensuremath{+}0.64}{?}{lowseed}
\cmpdef{rig_r3_raw_mask_ssim}{\ensuremath{+}0.034}{?}{lowseed}
\cmpdef{rig_r3_raw_mask_lpips}{\ensuremath{-}0.023}{?}{lowseed}
\cmpdef{rig_r3_cam3_psnr}{\ensuremath{-}0.69}{?}{lowseed}
\cmpdef{rig_r3_selfcal_gain}{\ensuremath{+}1.11}{?}{lowseed}
\cmpdef{rig_r3_sensor_gain}{\ensuremath{+}0.29}{?}{lowseed}
\valdef{calib@bird@dx}{+1}
\valdef{calib@bird@dy}{+2}
\valdef{calib@bird@offset_ms}{+3.5}
\valdef{calib@bird@r2nom}{0.44}
\valdef{calib@bird@r2cal}{0.72}
\valdef{calib@bird@signnom}{0.942}
\valdef{calib@bird@signcal}{0.998}
\valdef{calib@bird@Cnom}{0.116}
\valdef{calib@bird@Ccal}{0.149}
\valdef{calib@bird@Cbias_pct}{22}
\valdef{calib@bird@frames}{300}
\valdef{calib@bird@events_M}{16.2}
\valdef{calib@bird@H}{510}
\valdef{calib@bird@W}{750}
\valdef{calib@bird@fps}{19.98}
\valdef{calib@bird@missed_pct}{1.4}
\valdef{calib@bird@inf_med_r_over_C}{0.49}
\valdef{calib@bird@inf_r2cal}{0.92}
\valdef{calib@bird@Cnom_g1}{0.116}
\valdef{calib@bird@Ccal_g1}{0.149}
\valdef{calib@bird@Cnom_g4}{0.145}
\valdef{calib@bird@Ccal_g4}{0.159}
\valdef{calib@bird@Cnom_g8}{0.149}
\valdef{calib@bird@Ccal_g8}{0.158}
\valdef{calib@bird@count1_over_C}{0.74}
\valdef{calib@bird@count2_over_C}{1.11}
\valdef{calib@bird@count4_over_C}{1.04}
\valdef{calib@bird@count7_over_C}{0.88}
\valdef{calib@bird@count10_over_C}{0.70}
\valdef{calib@excavator@dx}{+0}
\valdef{calib@excavator@dy}{+0}
\valdef{calib@excavator@offset_ms}{+4.5}
\valdef{calib@excavator@r2nom}{0.54}
\valdef{calib@excavator@r2cal}{0.56}
\valdef{calib@excavator@signnom}{0.962}
\valdef{calib@excavator@signcal}{0.966}
\valdef{calib@excavator@Cnom}{0.180}
\valdef{calib@excavator@Ccal}{0.183}
\valdef{calib@excavator@Cbias_pct}{2}
\valdef{calib@excavator@frames}{260}
\valdef{calib@excavator@events_M}{10.9}
\valdef{calib@excavator@H}{520}
\valdef{calib@excavator@W}{800}
\valdef{calib@excavator@fps}{19.99}
\valdef{calib@excavator@missed_pct}{12.6}
\valdef{calib@excavator@inf_med_r_over_C}{0.93}
\valdef{calib@excavator@inf_r2cal}{0.82}
\valdef{calib@excavator@Cnom_g1}{0.180}
\valdef{calib@excavator@Ccal_g1}{0.183}
\valdef{calib@excavator@Cnom_g4}{0.184}
\valdef{calib@excavator@Ccal_g4}{0.185}
\valdef{calib@excavator@Cnom_g8}{0.181}
\valdef{calib@excavator@Ccal_g8}{0.181}
\valdef{calib@excavator@count1_over_C}{0.53}
\valdef{calib@excavator@count2_over_C}{1.10}
\valdef{calib@excavator@count4_over_C}{1.13}
\valdef{calib@excavator@count7_over_C}{0.86}
\valdef{calib@excavator@count10_over_C}{0.62}
\valdef{calib@jeep@dx}{+0}
\valdef{calib@jeep@dy}{+0}
\valdef{calib@jeep@offset_ms}{+0.5}
\valdef{calib@jeep@r2nom}{0.66}
\valdef{calib@jeep@r2cal}{0.65}
\valdef{calib@jeep@signnom}{0.987}
\valdef{calib@jeep@signcal}{0.987}
\valdef{calib@jeep@Cnom}{0.147}
\valdef{calib@jeep@Ccal}{0.146}
\valdef{calib@jeep@Cbias_pct}{-1}
\valdef{calib@jeep@frames}{300}
\valdef{calib@jeep@events_M}{13.0}
\valdef{calib@jeep@H}{510}
\valdef{calib@jeep@W}{750}
\valdef{calib@jeep@fps}{19.98}
\valdef{calib@jeep@missed_pct}{4.2}
\valdef{calib@jeep@inf_med_r_over_C}{0.64}
\valdef{calib@jeep@inf_r2cal}{0.87}
\valdef{calib@jeep@Cnom_g1}{0.147}
\valdef{calib@jeep@Ccal_g1}{0.146}
\valdef{calib@jeep@Cnom_g4}{0.163}
\valdef{calib@jeep@Ccal_g4}{0.162}
\valdef{calib@jeep@Cnom_g8}{0.163}
\valdef{calib@jeep@Ccal_g8}{0.163}
\valdef{calib@jeep@count1_over_C}{0.69}
\valdef{calib@jeep@count2_over_C}{1.11}
\valdef{calib@jeep@count4_over_C}{1.10}
\valdef{calib@jeep@count7_over_C}{1.01}
\valdef{calib@jeep@count10_over_C}{0.80}
\valdef{calib@sunflower@dx}{-1}
\valdef{calib@sunflower@dy}{+0}
\valdef{calib@sunflower@offset_ms}{+8.5}
\valdef{calib@sunflower@r2nom}{0.65}
\valdef{calib@sunflower@r2cal}{0.68}
\valdef{calib@sunflower@signnom}{0.989}
\valdef{calib@sunflower@signcal}{0.995}
\valdef{calib@sunflower@Cnom}{0.149}
\valdef{calib@sunflower@Ccal}{0.152}
\valdef{calib@sunflower@Cbias_pct}{2}
\valdef{calib@sunflower@frames}{300}
\valdef{calib@sunflower@events_M}{12.2}
\valdef{calib@sunflower@H}{510}
\valdef{calib@sunflower@W}{750}
\valdef{calib@sunflower@fps}{19.98}
\valdef{calib@sunflower@missed_pct}{2.6}
\valdef{calib@sunflower@inf_med_r_over_C}{0.57}
\valdef{calib@sunflower@inf_r2cal}{0.89}
\valdef{calib@sunflower@Cnom_g1}{0.149}
\valdef{calib@sunflower@Ccal_g1}{0.152}
\valdef{calib@sunflower@Cnom_g4}{0.166}
\valdef{calib@sunflower@Ccal_g4}{0.168}
\valdef{calib@sunflower@Cnom_g8}{0.165}
\valdef{calib@sunflower@Ccal_g8}{0.166}
\valdef{calib@sunflower@count1_over_C}{0.74}
\valdef{calib@sunflower@count2_over_C}{1.09}
\valdef{calib@sunflower@count4_over_C}{1.08}
\valdef{calib@sunflower@count7_over_C}{0.93}
\valdef{calib@sunflower@count10_over_C}{0.68}
\valdef{runtime@gpu}{RTX 3090}
\valdef{route@motion@psnr@n}{6}
\valdef{route@motion@psnr@neg}{6}
\valdef{route@motion@psnr@pos}{0}
\valdef{route@motion@psnr@min}{\ensuremath{-}0.84}
\valdef{route@motion@psnr@max}{0.00}
\valdef{route@motion@psnr@negnoise}{4}
\valdef{route@motion@psnr@posnoise}{0}
\valdef{route@motion@lpips@n}{6}
\valdef{route@motion@lpips@neg}{2}
\valdef{route@motion@lpips@pos}{4}
\valdef{route@motion@lpips@min}{\ensuremath{-}0.01}
\valdef{route@motion@lpips@max}{\ensuremath{+}0.01}
\valdef{route@motion@lpips@negnoise}{0}
\valdef{route@motion@lpips@posnoise}{0}
\valdef{route@motion@mask_psnr@n}{6}
\valdef{route@motion@mask_psnr@neg}{6}
\valdef{route@motion@mask_psnr@pos}{0}
\valdef{route@motion@mask_psnr@min}{\ensuremath{-}1.75}
\valdef{route@motion@mask_psnr@max}{\ensuremath{-}0.75}
\valdef{route@motion@mask_psnr@negnoise}{6}
\valdef{route@motion@mask_psnr@posnoise}{0}
\valdef{route@motion@mid_psnr@n}{6}
\valdef{route@motion@mid_psnr@neg}{5}
\valdef{route@motion@mid_psnr@pos}{1}
\valdef{route@motion@mid_psnr@min}{\ensuremath{-}0.79}
\valdef{route@motion@mid_psnr@max}{\ensuremath{+}0.04}
\valdef{route@motion@mid_psnr@negnoise}{4}
\valdef{route@motion@mid_psnr@posnoise}{0}
\valdef{route@motion@mid_mask_psnr@n}{6}
\valdef{route@motion@mid_mask_psnr@neg}{6}
\valdef{route@motion@mid_mask_psnr@pos}{0}
\valdef{route@motion@mid_mask_psnr@min}{\ensuremath{-}1.59}
\valdef{route@motion@mid_mask_psnr@max}{\ensuremath{-}0.76}
\valdef{route@motion@mid_mask_psnr@negnoise}{6}
\valdef{route@motion@mid_mask_psnr@posnoise}{0}
\valdef{route@color@psnr@n}{6}
\valdef{route@color@psnr@neg}{6}
\valdef{route@color@psnr@pos}{0}
\valdef{route@color@psnr@min}{\ensuremath{-}0.57}
\valdef{route@color@psnr@max}{\ensuremath{-}0.04}
\valdef{route@color@psnr@negnoise}{3}
\valdef{route@color@psnr@posnoise}{0}
\valdef{route@color@lpips@n}{6}
\valdef{route@color@lpips@neg}{1}
\valdef{route@color@lpips@pos}{5}
\valdef{route@color@lpips@min}{0.00}
\valdef{route@color@lpips@max}{\ensuremath{+}0.01}
\valdef{route@color@lpips@negnoise}{0}
\valdef{route@color@lpips@posnoise}{0}
\valdef{route@color@mask_psnr@n}{6}
\valdef{route@color@mask_psnr@neg}{6}
\valdef{route@color@mask_psnr@pos}{0}
\valdef{route@color@mask_psnr@min}{\ensuremath{-}0.47}
\valdef{route@color@mask_psnr@max}{0.00}
\valdef{route@color@mask_psnr@negnoise}{4}
\valdef{route@color@mask_psnr@posnoise}{0}
\valdef{route@color@mid_psnr@n}{6}
\valdef{route@color@mid_psnr@neg}{6}
\valdef{route@color@mid_psnr@pos}{0}
\valdef{route@color@mid_psnr@min}{\ensuremath{-}0.51}
\valdef{route@color@mid_psnr@max}{\ensuremath{-}0.09}
\valdef{route@color@mid_psnr@negnoise}{4}
\valdef{route@color@mid_psnr@posnoise}{0}
\valdef{route@color@mid_mask_psnr@n}{6}
\valdef{route@color@mid_mask_psnr@neg}{5}
\valdef{route@color@mid_mask_psnr@pos}{1}
\valdef{route@color@mid_mask_psnr@min}{\ensuremath{-}0.57}
\valdef{route@color@mid_mask_psnr@max}{\ensuremath{+}0.01}
\valdef{route@color@mid_mask_psnr@negnoise}{5}
\valdef{route@color@mid_mask_psnr@posnoise}{0}
\valdef{route@tl@psnr@n}{6}
\valdef{route@tl@psnr@neg}{4}
\valdef{route@tl@psnr@pos}{2}
\valdef{route@tl@psnr@min}{\ensuremath{-}0.12}
\valdef{route@tl@psnr@max}{\ensuremath{+}0.14}
\valdef{route@tl@psnr@negnoise}{0}
\valdef{route@tl@psnr@posnoise}{0}
\valdef{route@tl@lpips@n}{6}
\valdef{route@tl@lpips@neg}{2}
\valdef{route@tl@lpips@pos}{4}
\valdef{route@tl@lpips@min}{0.00}
\valdef{route@tl@lpips@max}{0.00}
\valdef{route@tl@lpips@negnoise}{0}
\valdef{route@tl@lpips@posnoise}{0}
\valdef{route@tl@mask_psnr@n}{6}
\valdef{route@tl@mask_psnr@neg}{5}
\valdef{route@tl@mask_psnr@pos}{1}
\valdef{route@tl@mask_psnr@min}{\ensuremath{-}0.26}
\valdef{route@tl@mask_psnr@max}{\ensuremath{+}0.02}
\valdef{route@tl@mask_psnr@negnoise}{3}
\valdef{route@tl@mask_psnr@posnoise}{0}
\valdef{route@tl@mid_psnr@n}{6}
\valdef{route@tl@mid_psnr@neg}{4}
\valdef{route@tl@mid_psnr@pos}{2}
\valdef{route@tl@mid_psnr@min}{\ensuremath{-}0.59}
\valdef{route@tl@mid_psnr@max}{\ensuremath{+}0.09}
\valdef{route@tl@mid_psnr@negnoise}{2}
\valdef{route@tl@mid_psnr@posnoise}{0}
\valdef{route@tl@mid_mask_psnr@n}{6}
\valdef{route@tl@mid_mask_psnr@neg}{6}
\valdef{route@tl@mid_mask_psnr@pos}{0}
\valdef{route@tl@mid_mask_psnr@min}{\ensuremath{-}0.36}
\valdef{route@tl@mid_mask_psnr@max}{\ensuremath{-}0.20}
\valdef{route@tl@mid_mask_psnr@negnoise}{6}
\valdef{route@tl@mid_mask_psnr@posnoise}{0}
\valdef{route@sensorOpen@psnr@n}{6}
\valdef{route@sensorOpen@psnr@neg}{0}
\valdef{route@sensorOpen@psnr@pos}{6}
\valdef{route@sensorOpen@psnr@min}{\ensuremath{+}0.35}
\valdef{route@sensorOpen@psnr@max}{\ensuremath{+}0.88}
\valdef{route@sensorOpen@psnr@negnoise}{0}
\valdef{route@sensorOpen@psnr@posnoise}{6}
\valdef{route@sensorOpen@lpips@n}{6}
\valdef{route@sensorOpen@lpips@neg}{6}
\valdef{route@sensorOpen@lpips@pos}{0}
\valdef{route@sensorOpen@lpips@min}{\ensuremath{-}0.02}
\valdef{route@sensorOpen@lpips@max}{0.00}
\valdef{route@sensorOpen@lpips@negnoise}{0}
\valdef{route@sensorOpen@lpips@posnoise}{0}
\valdef{route@sensorOpen@mask_psnr@n}{6}
\valdef{route@sensorOpen@mask_psnr@neg}{1}
\valdef{route@sensorOpen@mask_psnr@pos}{5}
\valdef{route@sensorOpen@mask_psnr@min}{\ensuremath{-}0.04}
\valdef{route@sensorOpen@mask_psnr@max}{\ensuremath{+}0.57}
\valdef{route@sensorOpen@mask_psnr@negnoise}{0}
\valdef{route@sensorOpen@mask_psnr@posnoise}{4}
\valdef{route@sensorOpen@mid_psnr@n}{6}
\valdef{route@sensorOpen@mid_psnr@neg}{0}
\valdef{route@sensorOpen@mid_psnr@pos}{6}
\valdef{route@sensorOpen@mid_psnr@min}{\ensuremath{+}0.36}
\valdef{route@sensorOpen@mid_psnr@max}{\ensuremath{+}1.15}
\valdef{route@sensorOpen@mid_psnr@negnoise}{0}
\valdef{route@sensorOpen@mid_psnr@posnoise}{6}
\valdef{route@sensorOpen@mid_mask_psnr@n}{6}
\valdef{route@sensorOpen@mid_mask_psnr@neg}{1}
\valdef{route@sensorOpen@mid_mask_psnr@pos}{5}
\valdef{route@sensorOpen@mid_mask_psnr@min}{\ensuremath{-}0.04}
\valdef{route@sensorOpen@mid_mask_psnr@max}{\ensuremath{+}0.54}
\valdef{route@sensorOpen@mid_mask_psnr@negnoise}{0}
\valdef{route@sensorOpen@mid_mask_psnr@posnoise}{5}
\valdef{route@ncells}{6}
\valdef{noise@rerun_db}{0.17}
\valdef{route@sensor@cratio_min}{0.65}
\valdef{route@sensor@cratio_max}{0.75}
\valdef{route@sensor@cratio_n}{12}
\valdef{route@seeds_min}{2}
\valdef{route@seeds_max}{2}
\valdef{binned@ndone}{12}
\valdef{binned@ntotal}{12}
\valdef{binned@psnr@min}{\ensuremath{-}1.13}
\valdef{binned@psnr@max}{\ensuremath{-}0.39}
\valdef{binned@psnr@n}{12}
\valdef{binned@psnr@negnoise}{12}
\valdef{binned@mask_psnr@min}{\ensuremath{-}1.10}
\valdef{binned@mask_psnr@max}{\ensuremath{-}0.60}
\valdef{binned@mask_psnr@n}{12}
\valdef{binned@mask_psnr@negnoise}{12}
\valdef{fixedC@psnr@min}{\ensuremath{-}1.24}
\valdef{fixedC@psnr@max}{\ensuremath{-}0.48}
\valdef{fixedC@psnr@neg}{6}
\valdef{fixedC@psnr@n}{6}
\valdef{rig@exposure_ms}{14}
\valdef{rig@lattice_hz}{10}
\valdef{rig@roll@lattice}{64}
\valdef{rig@roll@ntrain}{16}
\valdef{rig@roll@ntest}{48}
\valdef{rig@roll@seconds}{6.4}
\valdef{rig@roll@events_M}{40.5}
\valdef{rig@roll@nevcam}{4}
\valdef{rig@k21@lattice}{63}
\valdef{rig@k21@ntrain}{16}
\valdef{rig@k21@ntest}{47}
\valdef{rig@k21@seconds}{6.3}
\valdef{rig@k21@events_M}{31.8}
\valdef{rig@k21@nevcam}{4}
\valdef{rig@dt64b@lattice}{61}
\valdef{rig@dt64b@ntrain}{16}
\valdef{rig@dt64b@ntest}{45}
\valdef{rig@dt64b@seconds}{6.1}
\valdef{rig@dt64b@events_M}{32.5}
\valdef{rig@dt64b@nevcam}{4}
\valdef{rig@w61@lattice}{61}
\valdef{rig@w61@ntrain}{16}
\valdef{rig@w61@ntest}{45}
\valdef{rig@w61@seconds}{6.1}
\valdef{rig@w61@events_M}{25.9}
\valdef{rig@w61@nevcam}{4}
\valdef{rig@w16@lattice}{61}
\valdef{rig@w16@ntrain}{16}
\valdef{rig@w16@ntest}{45}
\valdef{rig@w16@seconds}{6.1}
\valdef{rig@w16@events_M}{24.1}
\valdef{rig@w16@nevcam}{4}
\valdef{rig@fb16@lattice}{61}
\valdef{rig@fb16@ntrain}{16}
\valdef{rig@fb16@ntest}{45}
\valdef{rig@fb16@seconds}{6.1}
\valdef{rig@fb16@events_M}{49.0}
\valdef{rig@fb16@nevcam}{4}
\valdef{rig@pair_cm_min}{4.8}
\valdef{rig@pair_cm_max}{7.5}
\valdef{rig@lattice_ms}{100.07}
\valdef{rig@group_ms}{400.3}
\valdef{rig@r3@ndraws}{4}
\valdef{rig@r3@range@psnr}{0.20}
\valdef{rig@r3@range@mask_psnr}{0.22}
\valdef{rig@r3@range@ssim}{0.001}
\valdef{rig@r3@range@mask_ssim}{0.003}
\valdef{rig@r3@range@lpips}{0.002}
\valdef{rig@r3@range@mask_lpips}{0.007}
\valdef{rig@sensor@cratio_min}{0.36}
\valdef{rig@sensor@cratio_max}{1.00}
\valdef{rig@def3dgs@nclips}{6}
\valdef{rig@def3dgs@psnr@min}{1.28}
\valdef{rig@def3dgs@psnr@max}{3.93}
\valdef{rig@def3dgs@mask_psnr@min}{1.66}
\valdef{rig@def3dgs@mask_psnr@max}{4.68}
\valdef{rig@def3dgs@mask_ssim@min}{\ensuremath{+}0.017}
\valdef{rig@def3dgs@mask_ssim@max}{\ensuremath{+}0.088}
\valdef{rig@def3dgs@mask_lpips@min}{\ensuremath{-}0.053}
\valdef{rig@def3dgs@mask_lpips@max}{\ensuremath{-}0.008}
\valdef{rig@ed3dgs@nclips}{6}
\valdef{rig@ed3dgs@psnr@min}{1.08}
\valdef{rig@ed3dgs@psnr@max}{3.63}
\valdef{rig@ed3dgs@mask_psnr@min}{1.24}
\valdef{rig@ed3dgs@mask_psnr@max}{4.31}
\valdef{rig@ed3dgs@mask_ssim@min}{\ensuremath{+}0.029}
\valdef{rig@ed3dgs@mask_ssim@max}{\ensuremath{+}0.101}
\valdef{rig@ed3dgs@mask_lpips@min}{\ensuremath{-}0.099}
\valdef{rig@ed3dgs@mask_lpips@max}{\ensuremath{-}0.038}
\valdef{rig@nclips}{6}
\valdef{heldout@replay@win}{3}
\valdef{heldout@replay@n}{4}
\valdef{heldoutig@replay@win}{0}
\valdef{heldoutig@replay@n}{4}
\valdef{heldout@ed3dgs@win}{4}
\valdef{heldout@ed3dgs@n}{4}
\valdef{heldoutig@ed3dgs@win}{2}
\valdef{heldoutig@ed3dgs@n}{4}
\valdef{heldout@4dgs@win}{4}
\valdef{heldout@4dgs@n}{4}
\valdef{heldoutig@4dgs@win}{2}
\valdef{heldoutig@4dgs@n}{4}
\valdef{heldout@rgb@win}{4}
\valdef{heldout@rgb@n}{4}
\valdef{heldoutig@rgb@win}{3}
\valdef{heldoutig@rgb@n}{4}
\valdef{heldout@lr@better}{0}
\valdef{heldout@lr@n}{4}
\valdef{poseref@bird@ours@rot}{0.10}
\valdef{poseref@bird@official@rot}{0.12}
\valdef{poseref@excavator@ours@rot}{0.05}
\valdef{poseref@excavator@official@rot}{0.05}
\valdef{poseref@jeep@ours@rot}{0.06}
\valdef{poseref@jeep@official@rot}{0.06}
\valdef{poseref@sunflower@ours@rot}{0.05}
\valdef{poseref@sunflower@official@rot}{0.07}
\valdef{selfcal@r3@clock_mae}{1.83}
\valdef{selfcal@r3@shift_mae}{0.44}
\valdef{flowteach@bird@200@ntracks}{5989}
\valdef{flowteach@bird@200@path_over_chord}{1.00}
\valdef{flowteach@bird@200@mid_err_line_px}{2.0}
\valdef{flowteach@bird@200@mid_err_model_px}{7.9}
\valdef{flowteach@bird@200@model_chord_ratio}{0.79}
\valdef{flowteach@bird@400@ntracks}{1563}
\valdef{flowteach@bird@400@path_over_chord}{1.00}
\valdef{flowteach@bird@400@mid_err_line_px}{2.4}
\valdef{flowteach@bird@400@mid_err_model_px}{14.8}
\valdef{flowteach@bird@400@model_chord_ratio}{0.74}
\valdef{flowteach@bird@400@net_ratio}{0.65}
\valdef{flowteach@bird@400@net_ratio@lo}{0.50}
\valdef{flowteach@bird@400@net_ratio@hi}{0.81}
\valdef{flowteach@bird@800@ntracks}{692}
\valdef{flowteach@bird@800@path_over_chord}{1.00}
\valdef{flowteach@bird@800@mid_err_line_px}{2.3}
\valdef{flowteach@bird@800@mid_err_model_px}{25.7}
\valdef{flowteach@bird@800@model_chord_ratio}{0.56}
\valdef{flowteach@bird@800@net_ratio}{0.32}
\valdef{flowteach@bird@800@net_ratio@lo}{0.25}
\valdef{flowteach@bird@800@net_ratio@hi}{0.45}
\valdef{flowteach@jeep@200@ntracks}{9779}
\valdef{flowteach@jeep@200@path_over_chord}{1.00}
\valdef{flowteach@jeep@200@mid_err_line_px}{1.3}
\valdef{flowteach@jeep@200@mid_err_model_px}{2.5}
\valdef{flowteach@jeep@200@model_chord_ratio}{0.96}
\valdef{flowteach@jeep@400@ntracks}{3553}
\valdef{flowteach@jeep@400@path_over_chord}{1.00}
\valdef{flowteach@jeep@400@mid_err_line_px}{1.1}
\valdef{flowteach@jeep@400@mid_err_model_px}{3.3}
\valdef{flowteach@jeep@400@model_chord_ratio}{0.92}
\valdef{flowteach@jeep@400@net_ratio}{0.98}
\valdef{flowteach@jeep@400@net_ratio@lo}{0.97}
\valdef{flowteach@jeep@400@net_ratio@hi}{1.00}
\valdef{flowteach@jeep@800@ntracks}{2318}
\valdef{flowteach@jeep@800@path_over_chord}{1.00}
\valdef{flowteach@jeep@800@mid_err_line_px}{1.7}
\valdef{flowteach@jeep@800@mid_err_model_px}{5.2}
\valdef{flowteach@jeep@800@model_chord_ratio}{0.93}
\valdef{flowteach@jeep@800@net_ratio}{0.97}
\valdef{flowteach@jeep@800@net_ratio@lo}{0.95}
\valdef{flowteach@jeep@800@net_ratio@hi}{0.98}
\valdef{flowteach@supp@r3@net_ratio}{0.97}
\valdef{flowteach@supp@r3@path_over_chord}{1.05}
\valdef{flowteach@supp@r3@mid_err_px}{9.9}
\valdef{flowteach@supp@r3@mid_err_model_px}{21.4}
}{}
\IfFileExists{tables/review_macros.tex}{
\valdef{rv@ab@bird_C@u@ssim}{0.0013}
\valdef{rv@ab@bird_C@u@lpips}{0.0027}
\valdef{rv@ab@bird_C@u@mask_ssim}{0.0029}
\valdef{rv@ab@bird_C@u@mask_lpips}{0.0060}
\valdef{rv@ab@bird_C@u@psnr}{0.19}
\valdef{rv@ab@bird_C@u@mask_psnr}{0.27}
\valdef{rv@ab@excavator_C@u@ssim}{0.0018}
\valdef{rv@ab@excavator_C@u@lpips}{0.0045}
\valdef{rv@ab@excavator_C@u@mask_ssim}{0.0045}
\valdef{rv@ab@excavator_C@u@mask_lpips}{0.0073}
\valdef{rv@ab@excavator_C@u@psnr}{0.38}
\valdef{rv@ab@excavator_C@u@mask_psnr}{0.36}
\valdef{rv@ab@bird_C@NOETG@ssim}{$-$0.0041}
\valdef{rv@ab@bird_C@NOETG@lpips}{+0.0050}
\valdef{rv@ab@bird_C@NOETG@mask_ssim}{$-$0.0160}
\valdef{rv@ab@bird_C@NOETG@mask_lpips}{+0.0131}
\valdef{rv@ab@bird_C@NOETG@psnr}{$-$0.63}
\valdef{rv@ab@bird_C@NOETG@mask_psnr}{$-$0.72}
\valdef{rv@ab@bird_C@NOX@ssim}{$-$0.0002}
\valdef{rv@ab@bird_C@NOX@lpips}{$-$0.0026}
\valdef{rv@ab@bird_C@NOX@mask_ssim}{$-$0.0092}
\valdef{rv@ab@bird_C@NOX@mask_lpips}{+0.0012}
\valdef{rv@ab@bird_C@NOX@psnr}{+0.03}
\valdef{rv@ab@bird_C@NOX@mask_psnr}{$-$0.23}
\valdef{rv@ab@bird_C@FINE10@ssim}{$-$0.0000}
\valdef{rv@ab@bird_C@FINE10@lpips}{$-$0.0028}
\valdef{rv@ab@bird_C@FINE10@mask_ssim}{$-$0.0073}
\valdef{rv@ab@bird_C@FINE10@mask_lpips}{$-$0.0005}
\valdef{rv@ab@bird_C@FINE10@psnr}{+0.01}
\valdef{rv@ab@bird_C@FINE10@mask_psnr}{$-$0.25}
\valdef{rv@ab@bird_C@NOFIRST@ssim}{$-$0.0024}
\valdef{rv@ab@bird_C@NOFIRST@lpips}{+0.0002}
\valdef{rv@ab@bird_C@NOFIRST@mask_ssim}{$-$0.0170}
\valdef{rv@ab@bird_C@NOFIRST@mask_lpips}{+0.0026}
\valdef{rv@ab@bird_C@NOFIRST@psnr}{$-$0.30}
\valdef{rv@ab@bird_C@NOFIRST@mask_psnr}{$-$0.49}
\valdef{rv@ab@bird_C@NOSURV@ssim}{$-$0.0005}
\valdef{rv@ab@bird_C@NOSURV@lpips}{+0.0000}
\valdef{rv@ab@bird_C@NOSURV@mask_ssim}{$-$0.0003}
\valdef{rv@ab@bird_C@NOSURV@mask_lpips}{$-$0.0020}
\valdef{rv@ab@bird_C@NOSURV@psnr}{$-$0.02}
\valdef{rv@ab@bird_C@NOSURV@mask_psnr}{+0.01}
\valdef{rv@ab@bird_C@NOMISS@ssim}{$-$0.0002}
\valdef{rv@ab@bird_C@NOMISS@lpips}{+0.0007}
\valdef{rv@ab@bird_C@NOMISS@mask_ssim}{$-$0.0007}
\valdef{rv@ab@bird_C@NOMISS@mask_lpips}{+0.0004}
\valdef{rv@ab@bird_C@NOMISS@psnr}{$-$0.03}
\valdef{rv@ab@bird_C@NOMISS@mask_psnr}{$-$0.01}
\valdef{rv@ab@bird_C@NOQUIET@ssim}{$-$0.0001}
\valdef{rv@ab@bird_C@NOQUIET@lpips}{$-$0.0011}
\valdef{rv@ab@bird_C@NOQUIET@mask_ssim}{$-$0.0003}
\valdef{rv@ab@bird_C@NOQUIET@mask_lpips}{$-$0.0017}
\valdef{rv@ab@bird_C@NOQUIET@psnr}{+0.04}
\valdef{rv@ab@bird_C@NOQUIET@mask_psnr}{+0.02}
\valdef{rv@ab@excavator_C@NOETG@ssim}{$-$0.0041}
\valdef{rv@ab@excavator_C@NOETG@lpips}{+0.0062}
\valdef{rv@ab@excavator_C@NOETG@mask_ssim}{$-$0.0129}
\valdef{rv@ab@excavator_C@NOETG@mask_lpips}{+0.0095}
\valdef{rv@ab@excavator_C@NOETG@psnr}{$-$1.12}
\valdef{rv@ab@excavator_C@NOETG@mask_psnr}{$-$1.21}
\valdef{rv@ab@excavator_C@NOX@ssim}{$-$0.0006}
\valdef{rv@ab@excavator_C@NOX@lpips}{$-$0.0063}
\valdef{rv@ab@excavator_C@NOX@mask_ssim}{$-$0.0069}
\valdef{rv@ab@excavator_C@NOX@mask_lpips}{$-$0.0095}
\valdef{rv@ab@excavator_C@NOX@psnr}{+0.04}
\valdef{rv@ab@excavator_C@NOX@mask_psnr}{$-$0.23}
\valdef{rv@ab@excavator_C@FINE10@ssim}{+0.0006}
\valdef{rv@ab@excavator_C@FINE10@lpips}{$-$0.0092}
\valdef{rv@ab@excavator_C@FINE10@mask_ssim}{$-$0.0035}
\valdef{rv@ab@excavator_C@FINE10@mask_lpips}{$-$0.0142}
\valdef{rv@ab@excavator_C@FINE10@psnr}{+0.28}
\valdef{rv@ab@excavator_C@FINE10@mask_psnr}{+0.02}
\valdef{rv@ab@excavator_C@FINE5@ssim}{+0.0009}
\valdef{rv@ab@excavator_C@FINE5@lpips}{$-$0.0103}
\valdef{rv@ab@excavator_C@FINE5@mask_ssim}{$-$0.0042}
\valdef{rv@ab@excavator_C@FINE5@mask_lpips}{$-$0.0139}
\valdef{rv@ab@excavator_C@FINE5@psnr}{+0.31}
\valdef{rv@ab@excavator_C@FINE5@mask_psnr}{$-$0.01}
\valdef{rv@ab@excavator_C@NOFIRST@ssim}{+0.0001}
\valdef{rv@ab@excavator_C@NOFIRST@lpips}{$-$0.0054}
\valdef{rv@ab@excavator_C@NOFIRST@mask_ssim}{$-$0.0028}
\valdef{rv@ab@excavator_C@NOFIRST@mask_lpips}{$-$0.0062}
\valdef{rv@ab@excavator_C@NOFIRST@psnr}{+0.02}
\valdef{rv@ab@excavator_C@NOFIRST@mask_psnr}{$-$0.17}
\valdef{rv@ab@excavator_C@NOSURV@ssim}{+0.0006}
\valdef{rv@ab@excavator_C@NOSURV@lpips}{$-$0.0030}
\valdef{rv@ab@excavator_C@NOSURV@mask_ssim}{+0.0014}
\valdef{rv@ab@excavator_C@NOSURV@mask_lpips}{$-$0.0047}
\valdef{rv@ab@excavator_C@NOSURV@psnr}{+0.13}
\valdef{rv@ab@excavator_C@NOSURV@mask_psnr}{+0.03}
\valdef{rv@ab@excavator_C@NOMISS@ssim}{+0.0010}
\valdef{rv@ab@excavator_C@NOMISS@lpips}{$-$0.0039}
\valdef{rv@ab@excavator_C@NOMISS@mask_ssim}{+0.0012}
\valdef{rv@ab@excavator_C@NOMISS@mask_lpips}{$-$0.0048}
\valdef{rv@ab@excavator_C@NOMISS@psnr}{+0.11}
\valdef{rv@ab@excavator_C@NOMISS@mask_psnr}{$-$0.02}
\valdef{rv@ab@excavator_C@NOQUIET@ssim}{+0.0020}
\valdef{rv@ab@excavator_C@NOQUIET@lpips}{$-$0.0057}
\valdef{rv@ab@excavator_C@NOQUIET@mask_ssim}{+0.0046}
\valdef{rv@ab@excavator_C@NOQUIET@mask_lpips}{$-$0.0074}
\valdef{rv@ab@excavator_C@NOQUIET@psnr}{+0.34}
\valdef{rv@ab@excavator_C@NOQUIET@mask_psnr}{+0.21}
\valdef{rv@ab@null_terms}{survival, missed crossings}
\valdef{rv@ab@null_n}{2}
\valdef{rv@fps5@all6_n}{4}
\valdef{rv@fps5@all6_names}{Bird, Excavator, Jeep, Sunflower}
\valdef{rv@fps5@rgb_better}{Excavator (LPIPS, object LPIPS); Jeep (LPIPS, object LPIPS)}
\valdef{rv@one@bird@vs_off@psnr}{+1.54}
\valdef{rv@one@bird@vs_off@mask_psnr}{+1.76}
\valdef{rv@one@bird@vs_off@ssim}{+0.0045}
\valdef{rv@one@bird@vs_off@lpips}{$-$0.0248}
\valdef{rv@one@bird@vs_off@mask_ssim}{+0.0066}
\valdef{rv@one@bird@vs_off@mask_lpips}{$-$0.0766}
\valdef{rv@one@excavator@vs_off@psnr}{+1.67}
\valdef{rv@one@excavator@vs_off@mask_psnr}{+1.52}
\valdef{rv@one@excavator@vs_off@ssim}{+0.0055}
\valdef{rv@one@excavator@vs_off@lpips}{$-$0.0319}
\valdef{rv@one@excavator@vs_off@mask_ssim}{+0.0207}
\valdef{rv@one@excavator@vs_off@mask_lpips}{$-$0.0520}
\valdef{rv@one@jeep@vs_off@psnr}{+0.12}
\valdef{rv@one@jeep@vs_off@mask_psnr}{+0.33}
\valdef{rv@one@jeep@vs_off@ssim}{$-$0.0004}
\valdef{rv@one@jeep@vs_off@lpips}{$-$0.0143}
\valdef{rv@one@jeep@vs_off@mask_ssim}{+0.0092}
\valdef{rv@one@jeep@vs_off@mask_lpips}{$-$0.0541}
\valdef{rv@one@sunflower@vs_off@psnr}{+3.70}
\valdef{rv@one@sunflower@vs_off@mask_psnr}{+5.09}
\valdef{rv@one@sunflower@vs_off@ssim}{+0.0219}
\valdef{rv@one@sunflower@vs_off@lpips}{$-$0.0697}
\valdef{rv@one@sunflower@vs_off@mask_ssim}{+0.1061}
\valdef{rv@one@sunflower@vs_off@mask_lpips}{$-$0.1392}
\valdef{rv@one@all@all6_n}{3}
\valdef{rv@one@all@all6_names}{Bird, Excavator, Sunflower}
\valdef{rv@one@R@all6_n}{3}
\valdef{rv@one@R@all6_names}{Bird, Excavator, Sunflower}
\valdef{rv@one@lead_n}{4}
\valdef{rv@one@lead_names}{Bird, Excavator, Jeep, Sunflower}
\valdef{rv@stats@cells_n}{60}
\valdef{rv@stats@cells_excl0}{59}
\valdef{rv@stats@min_win}{63}
\valdef{rv@stats@incl0_where}{Bird, object SSIM}
\valdef{rv@stats@min_win_where}{Bird, object SSIM}
\valdef{rv@stats@boot_n}{4000}
\valdef{rv@stats@block}{8}
\valdef{rv@rvfi@n}{5}
\valdef{rv@rvfi@tl_lpips_better}{5}
\valdef{rv@rvfi@tl_mlpips_better}{5}
\valdef{rv@rvfi@ours_psnr_lead}{4}
\valdef{rv@mem@nolog_names}{Bird, Jeep, Sunflower}
\valdef{rv@mem@min}{4.5}
\valdef{rv@mem@max}{7.9}
\valdef{rv@noise@mono@static_max}{3.1}
\valdef{rv@noise@mono@ba_max}{1.2}
\valdef{rv@noise@mono@hot}{0}
\valdef{rv@noise@rig@n_cams}{24}
\valdef{rv@noise@rig@ba_min}{4}
\valdef{rv@noise@rig@ba_max}{36}
\valdef{rv@noise@rig@ba_median}{17}
\valdef{rv@noise@rig@hot_max}{2.0}
\valdef{rv@replay@bird@ours}{0.251}
\valdef{rv@replay@bird@replay}{0.293}
\valdef{rv@replay@excavator@ours}{0.322}
\valdef{rv@replay@excavator@replay}{0.264}
\valdef{rv@replay@jeep@ours}{0.236}
\valdef{rv@replay@jeep@replay}{0.240}
\valdef{rv@replay@sunflower@ours}{0.222}
\valdef{rv@replay@sunflower@replay}{0.239}
\valdef{rv@replay@closer_names}{Excavator}
\valdef{rv@replay@closer_n}{1}
\valdef{rv@erfgs@r3@ssim}{0.907}
\valdef{rv@erfgs@r3@ours@ssim}{0.933}
\valdef{rv@erfgs@r3@lpips}{0.116}
\valdef{rv@erfgs@r3@ours@lpips}{0.062}
\valdef{rv@erfgs@r3@mask_ssim}{0.691}
\valdef{rv@erfgs@r3@ours@mask_ssim}{0.724}
\valdef{rv@erfgs@r3@mask_lpips}{0.194}
\valdef{rv@erfgs@r3@ours@mask_lpips}{0.145}
\valdef{rv@erfgs@r3@psnr}{26.23}
\valdef{rv@erfgs@r3@ours@psnr}{29.16}
\valdef{rv@erfgs@r3@mask_psnr}{19.65}
\valdef{rv@erfgs@r3@ours@mask_psnr}{21.20}
}{}
\newcommand{\abw}[1]{\textcolor{BrickRed}{#1}}   
\newcommand{\abb}[1]{\textcolor{RoyalBlue}{#1}}  

\floatstyle{ruled}
\newfloat{algorithm}{tbp}{loa}
\floatname{algorithm}{Algorithm}
\floatstyle{plain}

\newcommand{\method}{Legato\xspace}   
\newcommand{\uu}{\mathbf{u}}

\newcommand{\Cp}{C^{+}}
\newcommand{\Cn}{C^{-}}
\newcommand{\Lint}{\mathcal{L}_{\mathrm{int}}}

\newcommand{\Lsurv}{\mathcal{L}_{\mathrm{surv}}}
\newcommand{\Lfirst}{\mathcal{L}_{\mathrm{first}}}
\newcommand{\Lquiet}{\mathcal{L}_{\mathrm{quiet}}}
\newcommand{\Lev}{\mathcal{L}_{\mathrm{ev}}}

\definecolor{cvprblue}{rgb}{0.21,0.49,0.74}
\usepackage[pagebackref,breaklinks,colorlinks,allcolors=cvprblue]{hyperref}

\def\confName{CVPR}
\def\confYear{2027}

\title{Legato-GS: Per-Event Supervision for Dynamic Gaussian Reconstruction}

\author{Christopher Thirgood, Simon Hadfield\\
{\tt\small \{c.thirgood, s.hadfield\}@surrey.ac.uk}}

\begin{document}
\twocolumn[{%
\renewcommand\twocolumn[1][]{#1}%
\maketitle
    \begin{center}
    \captionsetup{type=figure}
    \centering
    \includegraphics[width=0.95\textwidth]{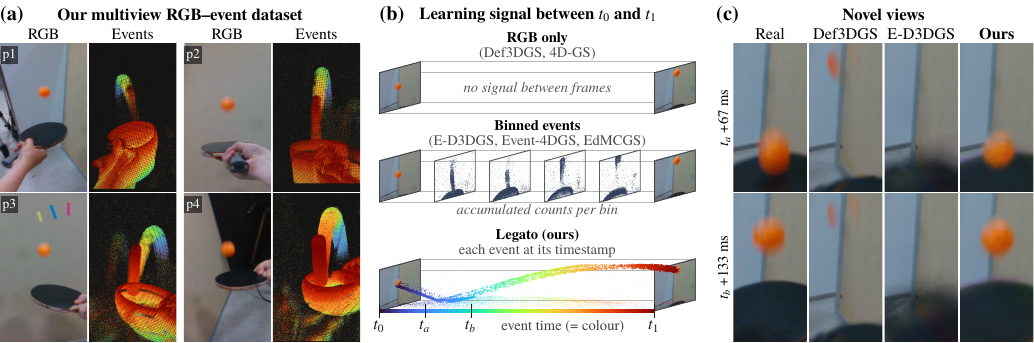}
    \vspace{-4mm}
    \captionof{figure}{\textbf{Legato-GS between the frames.} (a) RGB and event views from our multi-view rig we plan to release.
    (b) Sparse RGB frames, binned event inputs and the continuous event stream. (c) Reconstructions at intermediate times.}
    \label{fig:teaser}
    \end{center}
}]

\begin{abstract}
Reconstructing dynamic scenes from sparse RGB observations leaves the motion between frames ambiguous.
Event cameras can fill this gap, providing asynchronous measurements of brightness change with nanosecond-level timestamps. However, existing event-guided reconstruction methods typically aggregate events into coarse temporal bins, discarding their precise timing.
We introduce Legato-GS, a continuous-time dynamic Gaussian reconstruction method that directly exploits individual event timestamps alongside sparse RGB observations.
We model events as contrast-threshold crossings of rendered brightness relative to preceding events, accounting for missed crossings and event-free intervals.
By jointly optimising scene dynamics and sensor characteristics, event supervision constrains fine-scale motion, appearance, and transient structure.
An anchored event-count objective and event-based contrast maximisation provide complementary constraints.
Ablations show that event-level supervision improves reconstruction over count-integral alternatives in the tested settings.
To support real-world evaluation, we introduce a high-definition multiview RGB--event dataset comprising six dynamic scenes captured with four RGB--event camera pairs.
Legato-GS improves PSNR over E-D3DGS on all four single-pair benchmark scenes by up to \cmp{main_sunflower_psnr}\,dB and by 2.32\,dB on average across our six multiview sequences.
\end{abstract}



\section{Introduction}
\label{sec:intro}

Dynamic Gaussian splatting~\cite{kerbl2023gaussian,yang2024deformable,wu2024gaussians4d,li2024spacetime}
reconstructs moving scenes well when RGB frames sample motion densely. When frames are sparse, the scene between them is
less constrained, and fast-moving objects can blur or fragment (\cref{fig:teaser}). Event cameras provide complementary
measurements throughout these gaps. 
Each event records a contrast-threshold crossing in pixel brightness at the time it occurs~\cite{gallego2020survey}. 
Our goal is to use these asynchronous measurements with sparse
RGB frames to reconstruct a scene that evolves continuously between observations.

Existing event-guided Gaussian methods often aggregate event counts over intervals~\cite{xu2025eventboosted,wang2026edmcgs,he2025degs,zhou2025stdgs}, losing individual event timing~\cite{senthilkumar2026eventdiffusion}. Motion estimated from RGB frames can also help~\cite{gao2025gaussianflow}, but may miss the path between observations.

We introduce Legato-GS, a dynamic Gaussian reconstruction method trained with a per-event objective. Rather than
supervising brightness change only over an interval, we constrain the rendered signal at each event timestamp relative
to the preceding event at the same pixel. The objective accounts for missed crossings and samples the signal between
events to constrain periods of sensor silence. An anchored event-count term and
contrast maximisation provide complementary supervision. 
To account for differences between rendered brightness and each camera's response, we jointly optimise the scene,
contrast thresholds and brightness response.

Shared spline motion gives the scene a continuous trajectory, but short-lived changes such as an object appearing,
vanishing or changing shape need not follow that smooth motion. 
Legato-GS complements shared motion with event-time Gaussians that use learned temporal windows and residual velocities to represent such changes. 
The event objective
updates these Gaussians as well as motion and view-dependent colour, so observations between RGB frames can refine both
how the scene moves and how it appears.

Existing real multi-view event datasets use lower-resolution sensors or separate RGB and event views, while some have
not been released (\cref{tab:datasets} in the supplement). We introduce a dataset of dynamic scenes captured with four
RGB--event pairs and high-definition event cameras. The dataset provides moving-object masks and a
multi-view reconstruction benchmark (\cref{sec:dataset,sec:exp_rig}). We plan to release it with our code upon acceptance.

We evaluate with events around test frames withheld from all event-based methods. 
At 2.5\,fps RGB, Legato-GS improves
PSNR over E-D3DGS on all four single-pair benchmark scenes by up to \cmp{main_sunflower_psnr}\,dB
(\cref{tab:main_scenes} in the supplement). On our real multi-view rig, Legato-GS also achieves higher PSNR than E-D3DGS across all scenes (\cref{tab:rig}). Ablations show that event-level supervision improves reconstruction over count-based
alternatives. 
Forward simulation with TIDES~\cite{thirgood2026tides} also tests event prediction against withheld observations
(\cref{sec:exp_async,sec:exp_heldout}).

\noindent Our main contributions are:
\begin{enumerate}[leftmargin=*,itemsep=1pt,topsep=2pt]
  \item A per-event objective that constrains dynamic Gaussians at individual event timestamps and accounts for missed
  crossings and sensor silence.
  \item A jointly optimised event sensor that learns contrast thresholds and a brightness response for each camera.
  \item A continuous-time scene representation combining shared spline motion, view-dependent colour and event-time
  Gaussians for temporally local changes, jointly refined by event supervision.
  \item A real-world high-definition multi-view RGB--event dataset captured with four camera pairs,
  providing a new benchmark for dynamic reconstruction with events.
\end{enumerate}

\section{Related Work}
\label{sec:related}

\subsection{Dynamic Gaussian reconstruction.}
Deformable Gaussian methods extend static 3DGS~\cite{kerbl2023gaussian, thirgood2026featureslam, thirgood2025hypergs, lu2026splatwam} to 
moving scenes by predicting changes to
Gaussian positions and shapes~\cite{yang2024deformable,wu2024gaussians4d}. 
Shared motion bases reduce independent trajectories and encourage coherent motion~\cite{kratimenos2024dynmf,wang2025shape}, but sparse frames leave the path between observations weakly constrained. 
GaussianFlow~\cite{gao2025gaussianflow} adds pretrained optical-flow
supervision, whose errors can affect the reconstructed motion. 
Temporally supported Gaussians~\cite{li2024spacetime}
provide flexibility for short-lived changes, but sparse RGB frames do not directly constrain those changes between observations. 
\method combines shared spline motion with temporally local event-time
Gaussians and uses asynchronous events to supervise motion and appearance between sparse RGB observations.

\subsection{Event-guided dynamic reconstruction.}
E-D3DGS~\cite{xu2025eventboosted} combines events and RGB with deformable Gaussians, learning event thresholds while
matching accumulated event counts to rendered brightness changes. 
DEGS~\cite{he2025degs} uses event-derived flow to guide deformation, providing motion constraints that depend on the
estimated flow field. 
EdMCGS~\cite{wang2026edmcgs} instead
uses events to drive scene transitions, with the transition remaining active at inference. 
E-4DGS~\cite{feng2025e4dgs} introduces event-adaptive slicing and learns a contrast threshold, 
while comparing rendered brightness changes with event counts over each window. 
Aggregation discards individual event timing, and signed counts can also cancel opposing polarities. 
\method retains an anchored count term while also scoring individual events at their timestamps.
The learned scene can be rendered at held-out times without supplying events at inference.

\subsection{Per-event supervision and sensor modelling.}
E-NeRF~\cite{klenk2023enerf} supervises a radiance field with consecutive events 
at each pixel for static scenes observed
by a moving camera. 
Robust e-NeRF~\cite{low2023robust} models sensor non-idealities, 
including contrast-threshold variation
and refractory effects, in static-scene reconstruction. 
DE-NeRF~\cite{ma2023deformable} extends event-guided radiance
fields to dynamic scenes and renders individual event rays. 
Its event target uses the nearest RGB image and the signed
count accumulated between that image and the event, whereas our per-event objective also constrains the signal between
consecutive events at a pixel. 
Ray-based methods can query individual event rays directly. Gaussian splatting is typically
rasterised as an image, making a full render for every event costly. 
\method renders the scene at a small number of times
and interpolates the sensor-transformed log-brightness signal to score events at their timestamps. 
The objective accounts
for missed crossings and sampled intervals of sensor silence, while the scene, 
contrast thresholds and brightness response
are learned jointly.

\subsection{RGB--event datasets.}
Multi-view RGB datasets have supported dynamic scene reconstruction from 
multiple viewpoints~\cite{li2022neural3dvideo}.
Dynamic EventNeRF~\cite{rudnev2025dynamiceventnerf} extends this setting 
to real event measurements with six
hardware-synchronised DAVIS 346C cameras. 
The recorded RGB and event streams have a resolution of $346\times260$, and the
RGB frames were captured in low light with long exposures. 
4D E-SloMo~\cite{xu2026esloomo} introduces a high-resolution hybrid RGB--event multi-view system for high-speed
reconstruction. At the time of writing, we could not find a public release of its dataset or code.
Multi-view benchmarks such as the synthetic E-4DGS dataset~\cite{feng2025e4dgs} and ERF-GS~\cite{bai2026erfgs} instead
use simulated events. ERF-GS generates events from recorded RGB video, so their timing depends on the source frames and
the simulator's assumptions between them. Simulated events cannot directly measure brightness changes missing from the
source video, and frame-driven simulation can introduce timing artifacts near motion boundaries and occlusions
~\cite{thirgood2026tides}. Real event recordings provide independent measurements between RGB frames and expose methods
to sensor noise, calibration and synchronisation challenges.

\section{Method}
\label{sec:method}

\begin{figure*}[t]
  \centering
  \includegraphics[width=0.92\linewidth]{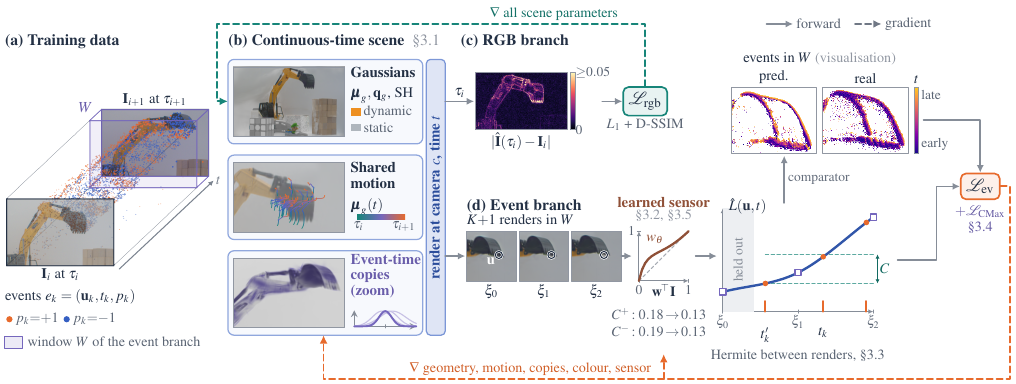}
  \caption{\textbf{Legato-GS overview.} Sparse RGB and individual events supervise a continuous dynamic Gaussian scene and an event sensor. Interpolated renders score each event at its timestamp and refine scene motion and appearance.}
  \label{fig:overview}
\end{figure*}

Given RGB frames $\mathbf I_i$ at times $\tau_i$, camera poses and events $e_k=(\uu_k,t_k,p_k)$, \method learns a dynamic
Gaussian scene and an event sensor for each event camera. The event location is $\uu_k$, its timestamp is $t_k$ and its
polarity $p_k\in\{+1,-1\}$ indicates an increase or decrease in brightness. We first define the scene representation and sensor model, then formulate event supervision using a brightness signal interpolated from sparse renders, as shown in \cref{fig:overview}.

\subsection{Continuous-time scene}
\label{sec:scene}

Each Gaussian $g$ has a canonical mean $\bm\mu_g$, a canonical rotation quaternion $\mathbf q_g$, scale, opacity and
degree-3 spherical-harmonic colour. Following E-D3DGS, we first fit a static scene to RGB frames and mark Gaussians near regions that the static model
fails to explain as dynamic. Only these dynamic Gaussians move. Cameras at event times are obtained from training poses
rather than held-out poses. We describe the decomposition and camera interpolation in the supplement.

\paragraph{Shared motion.}
Independent Gaussian trajectories are weakly constrained by sparse frames. To encourage coherent motion, we blend
$B$ shared rigid motion bases~\cite{kratimenos2024dynmf,wang2025shape} for each Gaussian
\begin{equation}
  \bm\mu_g(t)=\textstyle\sum_{b=1}^{B} \omega_{gb}\big(\mathbf R_b(t)(\bm\mu_g-\mathbf p_b)+\mathbf p_b+\bm\tau_b(t)\big),
  \label{eq:shared_motion}
\end{equation}
where $\bm\mu_g(t)$ is the Gaussian centre at time $t$, $\omega_{gb}$ is its learned softmax weight for basis $b$,
$\mathbf R_b(t)$ and $\bm\tau_b(t)$ are the basis rotation and translation, and $\mathbf p_b$ is its pivot. Both
rotation and translation vary as cubic B-splines. To rotate the Gaussian consistently with the blended bases, we set
$\mathbf q_g(t)=\mathrm{normalize}(\sum_b\omega_{gb}\mathbf q_b(t))\otimes\mathbf q_g$, where $\mathbf q_g(t)$ is its
rotation at time $t$, $\mathbf q_b(t)$ is the basis rotation quaternion, $\mathrm{normalize}$ normalises the weighted
quaternion sum and $\otimes$ denotes quaternion multiplication. A second-difference prior $\mathcal L_{\mathrm{smooth}}$
discourages irregular basis trajectories. RGB anchors motion at frame times, while events constrain it inside the gaps.

\paragraph{Event-time Gaussians.}
A shared, smooth motion basis can be too restrictive for local changes that occur over only part of a sequence. At the
dynamic decomposition, we replace a fraction $\rho_{\mathrm{ETG}}$ of dynamic Gaussians with $m$ temporally local copies. Each copy has
a learned temporal centre $t_g^c$, temporal width $\sigma_g$ and residual velocity $\mathbf v_g$. Its opacity is scaled by
$\exp(-(t-t_g^c)^2/\sigma_g^2)$ and its centre receives the local displacement $\mathbf v_g(t-t_g^c)$ on top of the shared
motion~\cite{li2024spacetime,wang2026retimegs}. The windows initially tile the sequence. The shared bases describe
coherent motion, while the local copies can adapt when a region departs from that motion over a shorter period. Event
supervision guides these local geometric and motion adjustments between RGB frames.

\subsection{Event camera model}
\label{sec:signal}

An event camera responds to changes in log brightness rather than RGB colour. To relate a rendered RGB image to event
measurements while allowing for camera response differences, we transform its luminance into log brightness
\begin{equation}
  L(\uu,t)=\psi\big(w_\theta(\mathbf w^{\top}\mathbf I(\uu,t))\big),\quad \psi(y)=\ln(1+255\,y),
  \label{eq:signal}
\end{equation}
where $L(\uu,t)$ is the event-domain signal at pixel $\uu$ and time $t$, $\mathbf I(\uu,t)$ is the rendered RGB colour,
$\mathbf w$ contains Rec.\,601 luminance weights, $w_\theta$ is a learned monotone piecewise-linear response with
parameters $\theta$, and $\psi$ is the fixed log transform applied to its output $y$. Each event camera has positive and
negative thresholds $C^+$ and $C^-$. In the ideal comparator, an event occurs when the signal differs from the stored
pixel reference by the corresponding signed threshold, after which the reference advances by that threshold. Real readout
can also delay or omit events~\cite{thirgood2026tides}.

\subsection{Per-event objective}
\label{sec:likelihood}

A count integral compares brightness at the endpoints of an interval with the accumulated 
event count. 
It constrains the net change but does not preserve when individual events occurred. 
Our objective retains this longer-range constraint while supervising individual 
threshold crossings and sampling event-free intervals. 

\paragraph{Continuous signal from sparse renders.}
To evaluate individual timestamps without a full render for every event, we interpolate log brightness between a small
number of renders. For each sampled training frame, we place a window $[\xi_0,\xi_K]$ of length $W$ in an adjacent
training-frame gap and render $L_j(\uu)=L(\uu,\xi_j)$ at $K+1$ equally spaced render times (interpolation knots) $\xi_j=\xi_0+jW/K$, where $j$
indexes knots and $K$ is the number of intervals. For a time $t\in[\xi_j,\xi_{j+1}]$, the cubic Hermite interpolant is
\begin{equation}
  \begin{aligned}
    \hat L(\uu,t)={}&h_{00}(s)L_j+h_{10}(s)\tfrac{W}{K}\dot L_j\\
    &+h_{01}(s)L_{j+1}+h_{11}(s)\tfrac{W}{K}\dot L_{j+1},
  \end{aligned}
  \label{eq:hermite}
\end{equation}
where $\hat L(\uu,t)$ is the interpolated brightness, $s=(t-\xi_j)K/W$ is the position within the interval,
$h_{00}$, $h_{10}$, $h_{01}$ and $h_{11}$ are the cubic Hermite basis functions, and $\dot L_j$ and $\dot L_{j+1}$
are slopes estimated by Catmull--Rom differences of the knot renders. The knots limit render cost without quantising
event times. With a 50\,ms window and $K{=}2$, three renders serve the events in the window. We evaluate $\hat L$ at
each event timestamp and at its preceding event at the same pixel.

\paragraph{Consecutive events and missed crossings.}
For event $k$ whose previous training event at the same pixel occurs at $t'_k$ within the window, let
$c_k=p_kC^{p_k}$ be its signed threshold, where $C^{p_k}$ selects $C^+$ when $p_k=+1$ and $C^-$ when $p_k=-1$.
Under an ideal single-crossing model, the signal change from $t'_k$ to $t_k$
should equal $c_k$. In real streams, readout limitations or events withheld by the training split can leave crossings
unobserved. Enforcing exactly one crossing would then push the scene towards an incorrect brightness change. We allow a
bounded number of same-polarity crossing hypotheses so a larger change can be explained without forcing it into one
threshold. To favour a single crossing when it explains the observations, we penalise additional hypotheses and minimise
the robust residual over their possible counts
\begin{equation}
  \mathcal L_{\mathrm{chain}}=\mathrm{mean}_k\min_{1\le n\le n_{\max}}\big[\rho_\eta(r_k(n))+\gamma\eta^2(n-1)\big],
  \label{eq:cross}
\end{equation}
where $r_k(n)=\hat L(\uu_k,t_k)-\hat L(\uu_k,t'_k)-n c_k$ is the residual for $n$ hypothesised crossings,
$\rho_\eta(r)=\eta^2(\sqrt{1+(r/\eta)^2}-1)$ is a robust penalty with scale $\eta$, $n_{\max}$ bounds the number
of crossings, $\gamma$ weights additional crossings, and the mean covers events whose predecessor lies in the window.
The minimising count $\hat n_k$ selects the hypothesis through which gradients flow. Further details are in
\cref{sec:supp_event_objective}.

\paragraph{Silence between events.}
Matching only the endpoints would also allow the interpolated signal to cross a threshold and return before the next
observed event. The silence term discourages these extra crossings so the trajectory reflects when events occur and when
the sensor remains quiet. For pairs assigned the single-crossing hypothesis, we penalise threshold violations at three interior
fractions between the events
\begin{equation}
  \Lsurv=\mathrm{mean}_{k\,\mid\,\hat n_k=1,\,f\in\mathcal F}
  \big([d_k(f)-C^+]_+^2+[-d_k(f)-C^-]_+^2\big),
  \label{eq:surv}
\end{equation}
where $\mathcal F=\{\frac14,\frac12,\frac34\}$ is the set of sampled fractions, $f$ is one such fraction,
$d_k(f)=\hat L(\uu_k,t'_k+f(t_k-t'_k))-\hat L(\uu_k,t'_k)$ is the brightness change since the preceding event,
$[x]_+=\max(x,0)$ is the positive part, and the mean covers pairs with $\hat n_k=1$ and their sample fractions. A quiet-pixel term $\Lquiet$ additionally constrains brightness changes at pixels with no
training events. With $\Omega_0$ denoting those pixels and $C_{\min}=\min(C^+,C^-)$, it is
$\Lquiet=\mathrm{mean}_{j\geq1,\,\uu\in\Omega_0}[|L_j(\uu)-L_0(\uu)|-2C_{\min}]_+^2$. The assumptions behind
the bounds are discussed in \cref{sec:supp_event_objective}.

\paragraph{The first event and the count anchor.}
The reference at the beginning of a window is unknown. For the first observed event at a pixel we therefore use a bounded
penalty instead of assuming the reference equals the initial rendered brightness. We use
$\Lfirst=\mathrm{mean}_k\big([-d^0_k]_+^2+[d^0_k-2|c_k|]_+^2\big)$, where
$d^0_k=p_k(\hat L(\uu_k,t_k)-L_0(\uu_k))$ is the polarity-aligned brightness change from the window start and the
mean covers events without a previous training event inside the window.

To anchor the interpolated trajectory to observed brightness, we also compare each knot with a training frame using the
signed count between them. For a training frame at $\tau_i$, let $L_i^{\mathrm{gt}}(\uu)$ be its brightness after the
same sensor transformation as the renders. The signed count residual compares this observation to each rendered knot
\begin{equation}
\begin{aligned}
  r_{ij}(\uu)={}&\mathrm{sgn}(\xi_j-\tau_i)\big(L_j(\uu)-L_i^{\mathrm{gt}}(\uu)\big)\\
  &-\big(C^+N^+_{ij}(\uu)-C^-N^-_{ij}(\uu)\big),
\end{aligned}
  \label{eq:count_residual}
\end{equation}
where $r_{ij}(\uu)$ is the residual between frame $i$ and knot $j$, $N^+_{ij}(\uu)$ and $N^-_{ij}(\uu)$ are the
nonnegative positive and negative event counts in the interval between $\tau_i$ and $\xi_j$, and
$\mathrm{sgn}(\xi_j-\tau_i)$ accounts for their temporal order. The anchored term $\Lint$ averages a robust penalty
on these residuals over knot times and pixels, providing a longer-range brightness constraint. Under event withholding, it uses the retained
counts with a robust penalty, as detailed in \cref{sec:supp_event_objective}.
To combine event timing, sensor silence and longer-range brightness supervision, we use
\begin{equation}
\begin{aligned}
  \Lev={}&s_{\mathrm{ev}}\big(w_{\mathrm{chain}}\mathcal L_{\mathrm{chain}}
  +w_{\mathrm{surv}}\Lsurv+w_{\mathrm{first}}\Lfirst\big)\\
  &+w_{\mathrm{int}}\Lint+w_{\mathrm q}\Lquiet,
\end{aligned}
  \label{eq:event_objective}
\end{equation}
where $\Lev$ is the event objective, $w_{\mathrm{chain}}$, $w_{\mathrm{surv}}$, $w_{\mathrm{first}}$,
$w_{\mathrm{int}}$ and $w_{\mathrm q}$ weight their corresponding losses, and $s_{\mathrm{ev}}$ ramps the per-event
terms during training. Further implementation
details are in \cref{sec:supp_event_objective}.

\subsection{Event gradients and contrast maximisation}
\label{sec:routes}

A brightness change along an event ray can arise from motion, visibility or appearance. We therefore allow the event
objective to update geometry, shared motion, event-time Gaussian parameters, spherical-harmonic colour and sensor
parameters. Restricting the gradient to motion would force the motion model to explain changes that may also depend on
appearance. The route ablations examine these update paths individually.

We complement brightness supervision with contrast maximisation~\cite{gallego2018unifying}. Events near a sampled time
are warped towards it using the rendered screen velocity of the dominant Gaussian. The objective rewards a sharper warped
event image relative to the unwarped image~\cite{stoffregen2020reducing}. This provides a motion-oriented signal from
event alignment in addition to the brightness constraints. It does not replace the per-event objective.

\subsection{Jointly learned event sensor}
\label{sec:sensor}

A fixed threshold and response may not match the event camera or the rendered brightness scale. Such a mismatch can
otherwise be absorbed into the reconstructed scene. We initialise each camera's thresholds from calibration and optimise
positive and negative corrections alongside a monotone brightness warp, aligning rendered brightness changes with the
observed event stream.
To keep thresholds positive, we parameterise $\log C^{\pm}=\log C^{\pm}_0+a^{\pm}$, where $C^{\pm}_0$ are the
calibrated thresholds and $a^{\pm}$ are learned log corrections. We fix $w_\theta(0)=0$ and $w_\theta(1)=1$ to constrain
the response scale, while weak priors keep the learned parameters near their initial values. Each event
camera on the rig has its own thresholds and response.

The learned response and thresholds~\cite{thirgood2026hydra} provide an effective sensor model for reconstruction. Their identifiability is
discussed in \cref{sec:supp_sensor}.

\subsection{Training and multi-camera capture}
\label{sec:impl}

To combine image appearance with event-driven motion and sensor calibration, we jointly optimise
\begin{equation}
  \mathcal L=\mathcal L_{\mathrm{rgb}}+\lambda_{\mathrm{ev}}\Lev+
  \lambda_{\mathrm{cm}}\mathcal L_{\mathrm{CMax}}+
  \lambda_{\mathrm s}\mathcal L_{\mathrm{smooth}}+\mathcal L_{\mathrm{prior}},
  \label{eq:total_loss}
\end{equation}
where $\mathcal L$ is the total loss, $\mathcal L_{\mathrm{rgb}}$ combines $L_1$ colour and structural similarity,
$\mathcal L_{\mathrm{CMax}}$ is the contrast-maximisation loss, $\mathcal L_{\mathrm{prior}}$ contains the sensor
priors, and $\lambda_{\mathrm{ev}}$, $\lambda_{\mathrm{cm}}$ and $\lambda_{\mathrm s}$ weight the event, contrast
and smoothness terms. We first fit the static RGB scene,
then activate dynamic Gaussians and event supervision. The sensor starts learning after the scene has had time to form an
initial brightness prediction. This staged schedule gives event and sensor updates a more stable starting point than a
random scene. Hyperparameters, registration and implementation details are given in the supplement
(\cref{sec:supp_sensor}).

On the multi-camera rig, all RGB and event cameras observe one shared scene from their calibrated 
viewpoints. 
Because the event cameras have no colocated RGB images, the count term uses a detached render from the corresponding
event viewpoint as its anchor. Recomputed on each sampled event-camera iteration, it provides a model-relative brightness
reference along the event camera's rays without assuming pixel alignment with a nearby RGB camera
(\cref{sec:supp_event_objective}). 
We also sample an RGB training frame on an event-camera iteration to keep the scene tied to
observed colour. With fixed rig cameras, a static scene should not generate motion events, so event-only updates do not
change static Gaussians. Event and sensor updates are staged during training, as described in the supplement.

\providecommand{\dy}{\ensuremath{\checkmark}}
\providecommand{\dn}{\ensuremath{\times}}

\section{Dataset acquisition and benchmark}
\label{sec:dataset}

\begin{figure}[t]
  \centering
  \includegraphics[width=\linewidth]{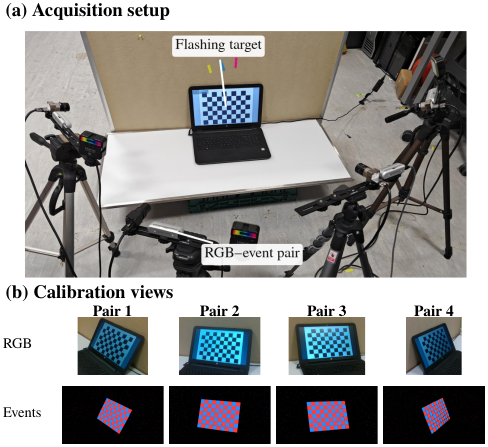}
  \vspace{-2mm}
  \caption{\textbf{Dataset acquisition.} (a) Four RGB--event pairs. (b) Cropped calibration views. Full views are in \cref{fig:rig_details}.}
  \label{fig:rig}
  \vspace{-2mm}
\end{figure}

We capture six real dynamic scenes using four RGB--event camera pairs arranged around the scene
(\cref{fig:rig}). Each pair combines a RealSense RGB camera with a nearby Prophesee EVK4 event camera.
The sensors have independent clocks and different optical centres, so clapper flashes align the streams and calibration
places the eight cameras in a common frame. Unlike single-pair datasets, the rig records simultaneous event measurements from four viewpoints. A detailed dataset comparison is in the supplement (\cref{tab:datasets}), but in summary Dynamic EventNeRF provides multi-view colour events at drastically reduced framerate and spatial resolution, whereas 4D E-SloMo uses separate RGB and event viewpoints and its
data are not made publicly available. 
The sequences in our dataset include a range of complex motions including rotating objects, moving foliage under different lighting and spinning fan blades. All of these have moving-object masks
for sparse-RGB reconstruction. Capture settings, calibration, per-sequence details and benchmark splits are in \cref{sec:supp_rig}. We plan
to release the dataset and Legato-GS code upon acceptance.

\section{Experiments}
\label{sec:experiments}

\subsection{Evaluation setup}
\label{sec:protocol}

We evaluate on the four real single-pair scenes of E-D3DGS~\cite{xu2025eventboosted} and on our new multi-view dataset.
We train with sparse RGB and hold out test frames and events within $\pm$10\,ms of each test time. Unless stated
otherwise, event-based methods use the same registered streams. Registration is described in
\cref{sec:exp_data,sec:supp_sensor}.

We compare RGB-only Def3DGS~\cite{yang2024deformable} and 4D-GS~\cite{wu2024gaussians4d} with the event-guided
E-D3DGS~\cite{xu2025eventboosted}, its Event-4DGS event-loss baseline and EdMCGS~\cite{wang2026edmcgs}. We implement Event-4DGS using the released E-D3DGS code with threshold learning and dynamic--static decomposition disabled. Our RGB-only control removes the event terms and contrast maximisation. We evaluate full frames
and moving-object regions with PSNR, SSIM and LPIPS using frozen evaluation masks. Object PSNR and SSIM use masked pixels, while object LPIPS uses a padded mask bounding box.
In result tables, red, orange and yellow mark first, second and third per column. Full protocols, baseline adaptations and seed details are in the supplement.

\subsection{Reconstruction from sparse RGB and events}
\label{sec:exp_main}

\begin{table}[t]
  \centering
  \caption{\textbf{Single-pair reconstruction at 2.5\,fps.} Equal-weight averages of the displayed scene means. Per-scene results and seed variation are in \cref{tab:main_scenes} in the supplement.}
  \label{tab:main}
  \scriptsize
  \setlength{\tabcolsep}{2pt}
  \resizebox{\linewidth}{!}{
\begin{tabular}{l|ccc|ccc}
\toprule
 & \multicolumn{3}{c|}{Full frame} & \multicolumn{3}{c}{Moving object} \\
Method & PSNR$\uparrow$ & SSIM$\uparrow$ & LPIPS$\downarrow$ & PSNR$\uparrow$ & SSIM$\uparrow$ & LPIPS$\downarrow$ \\
\midrule
Def3DGS & 26.38 & 0.880 & 0.097 & 20.13 & 0.680 & 0.186 \\
4D-GS & 29.68 & \cellcolor{orange!30}0.898 & \cellcolor{orange!30}0.062 & 22.57 & 0.719 & \cellcolor{orange!30}0.126 \\
Ours, RGB only & 28.21 & 0.889 & \cellcolor{yellow!45}0.071 & 21.77 & 0.704 & \cellcolor{yellow!45}0.135 \\
Event-4DGS & \cellcolor{orange!30}29.89 & 0.887 & 0.080 & \cellcolor{orange!30}24.18 & \cellcolor{orange!30}0.735 & 0.157 \\
E-D3DGS & \cellcolor{yellow!45}29.77 & \cellcolor{yellow!45}0.890 & 0.091 & \cellcolor{yellow!45}23.70 & \cellcolor{yellow!45}0.731 & 0.178 \\
EdMCGS & 28.19 & 0.876 & 0.127 & 21.62 & 0.684 & 0.261 \\
\textbf{Ours} & \cellcolor{red!25}\textbf{31.93} & \cellcolor{red!25}\textbf{0.903} & \cellcolor{red!25}\textbf{0.052} & \cellcolor{red!25}\textbf{26.12} & \cellcolor{red!25}\textbf{0.779} & \cellcolor{red!25}\textbf{0.093} \\
\bottomrule
\end{tabular}
}
\end{table}

\begin{figure*}[t]
  \centering
  \resizebox{\linewidth}{!}{
\setlength{\tabcolsep}{0.6pt}\renewcommand{\arraystretch}{0.5}
\begin{tabular}{@{}c@{\hspace{3pt}}ccccc@{}}
\multicolumn{6}{@{}l}{\scriptsize\textbf{Sunflower (monocular)}} \\[1pt]
\tiny full frame & \tiny Ground truth & \tiny \textbf{\method} & \tiny EdMCGS & \tiny E-D3DGS & \tiny Def3DGS~\cite{yang2024deformable} (RGB only) \\[1pt]
\includegraphics[height=0.148\linewidth]{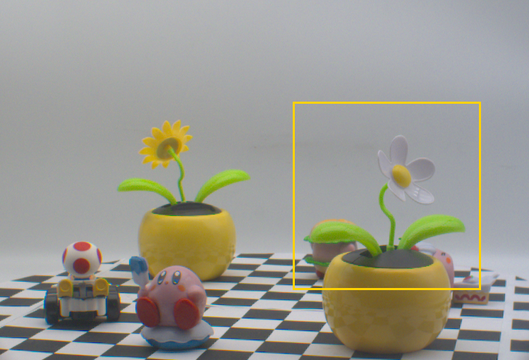} & \includegraphics[width=0.148\linewidth]{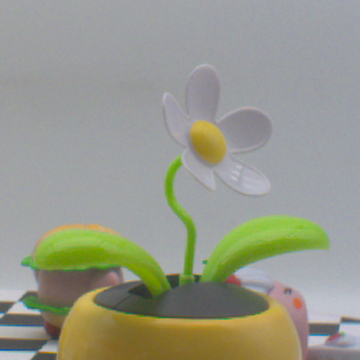} & \includegraphics[width=0.148\linewidth]{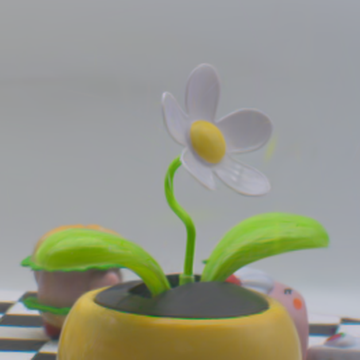} & \includegraphics[width=0.148\linewidth]{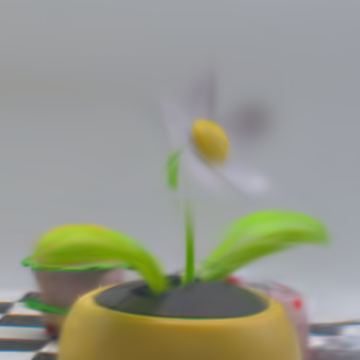} & \includegraphics[width=0.148\linewidth]{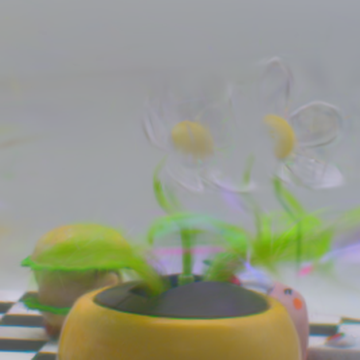} & \includegraphics[width=0.148\linewidth]{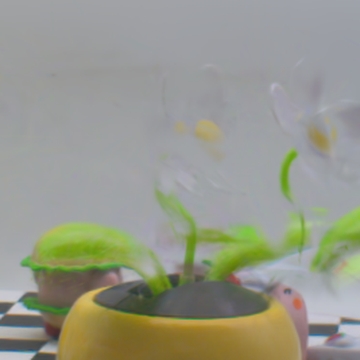} \\
\tiny frame 113 & \tiny mask PSNR & \tiny 29.45\,dB & \tiny 20.19\,dB & \tiny 19.61\,dB & \tiny 20.41\,dB \\
\end{tabular}
}\\[2pt]
  \vspace{-1mm}
  \resizebox{\linewidth}{!}{
\setlength{\tabcolsep}{0.6pt}\renewcommand{\arraystretch}{0.5}
\begin{tabular}{@{}c@{\hspace{3pt}}ccccc@{}}
\multicolumn{6}{@{}l}{\scriptsize\textbf{Bird (monocular)}} \\[1pt]
\tiny full frame & \tiny Ground truth & \tiny \textbf{\method} & \tiny EdMCGS & \tiny E-D3DGS & \tiny Def3DGS~\cite{yang2024deformable} (RGB only) \\[1pt]
\includegraphics[height=0.148\linewidth]{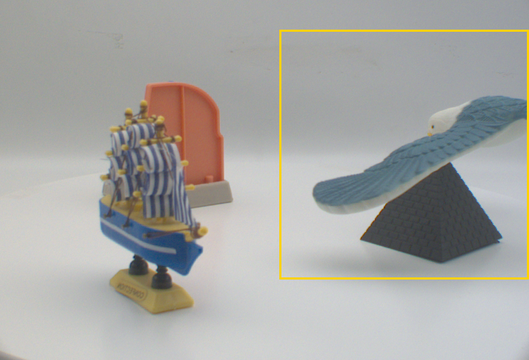} & \includegraphics[width=0.148\linewidth]{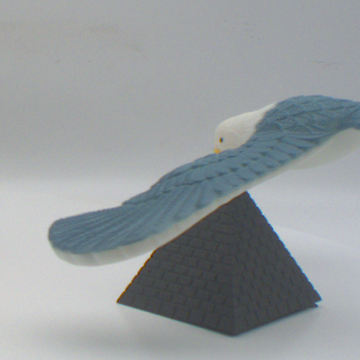} & \includegraphics[width=0.148\linewidth]{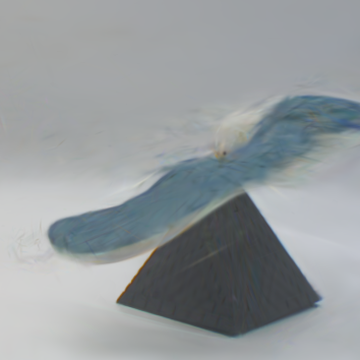} & \includegraphics[width=0.148\linewidth]{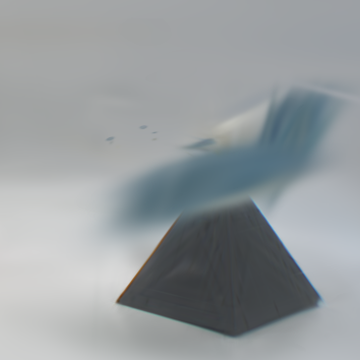} & \includegraphics[width=0.148\linewidth]{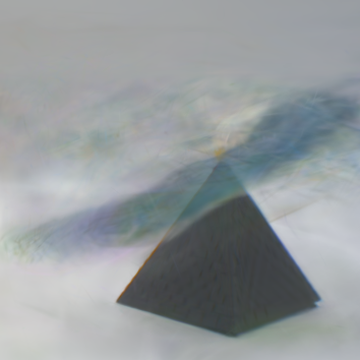} & \includegraphics[width=0.148\linewidth]{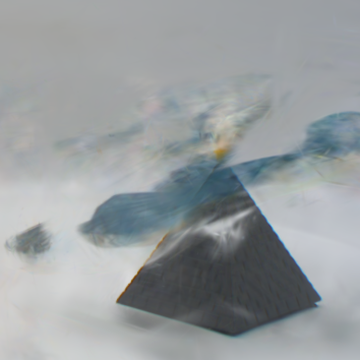} \\
\tiny frame 172, mid-gap & \tiny mask PSNR & \tiny 28.33\,dB & \tiny 17.33\,dB & \tiny 22.07\,dB & \tiny 16.59\,dB \\
\end{tabular}
}
  \vspace{-2mm}
  \caption{\textbf{Single-pair test time reconstruction.} Values give object PSNR.}
  \label{fig:qual}
\end{figure*}

\paragraph{Single-pair benchmark.}
Legato-GS leads the average full-frame and moving-object comparisons (\cref{tab:main}) and all four individual scenes (\cref{tab:main_scenes} in the supplement). The strongest baseline depends on the scene and metric. Event-4DGS is the closest in moving-object
PSNR on Bird and Sunflower, whereas E-D3DGS is closest on Excavator and Jeep. Their event supervision provides motion
information between RGB frames, which helps explain their advantage over the RGB-only methods on object PSNR. In contrast,
4D-GS is the strongest baseline in LPIPS and remains competitive on Jeep, showing that a strong RGB reconstruction alone
can preserve appearance even when its motion is less well constrained.

E-D3DGS and Event-4DGS match accumulated events to brightness changes over an interval. This constrains the net
change but allows different trajectories within the interval. Legato-GS additionally uses individual event times to
constrain that trajectory, with time-local Gaussians refining motion around event observations. The stronger
moving-object reconstruction, particularly on Sunflower, is consistent with these additional temporal constraints.
EdMCGS uses events to drive scene transitions, we follow their released real-data implementation.

Table \cref{tab:main} also shows a trade-off in interval-based event supervision. Event-4DGS and E-D3DGS raise
moving-object PSNR over RGB-only 4D-GS but have higher object LPIPS, so their motion gains come with degraded appearance. Legato-GS improves
both, with the best object PSNR and object LPIPS.

In the selected held-out Sunflower frame in \cref{fig:qual}, Legato-GS retains the flower and leaves while E-D3DGS
shows duplicated structure and EdMCGS blurs the flower. At the Bird mid-gap frame, our reconstruction preserves the
wing shape more clearly than both methods. These examples illustrate how event-time constraints can resolve motion away
from RGB observations. The controls in \cref{tab:ablation_core} examine those constraints and their routes into the scene.

\begin{table}[t]
  \centering
  \caption{\textbf{Prediction of withheld events using TIDES.} Lower Chamfer is better. The comparator uses a fixed sensor response. EdMCGS needs events at inference.}
  \label{tab:horizon}
  \footnotesize
  \resizebox{\linewidth}{!}{
\begin{tabular}{lcccc}
\toprule
Method & Bird & Excavator & Jeep & Sunflower \\
\midrule
Ours & \cellcolor{red!25}\mo{0.251} & \cellcolor{red!25}\mo{0.322} & \cellcolor{red!25}\mo{0.236} & \cellcolor{red!25}\mo{0.222} \\
E-D3DGS & \cellcolor{orange!30}\mo{0.314} & \cellcolor{orange!30}\mo{0.363} & \cellcolor{orange!30}\mo{0.272} & \cellcolor{yellow!45}\mo{0.277} \\
4D-GS & \cellcolor{yellow!45}\mo{0.389} & \cellcolor{yellow!45}\mo{0.453} & \cellcolor{yellow!45}\mo{0.321} & \cellcolor{orange!30}\mo{0.273} \\
RGB only & \mo{0.450} & \mo{0.531} & \mo{0.489} & \mo{0.293} \\
\bottomrule
\end{tabular}
}
  \vspace{-2mm}
\end{table}

\paragraph{Prediction of withheld events.}\label{sec:exp_heldout}
Similar RGB images at a held-out instant can arise from different brightness trajectories between frames. We therefore
render each scene forward and use the same TIDES comparator~\cite{thirgood2026tides} to predict withheld events, with
a per-model threshold fitted to training-event counts. Legato-GS achieves the lowest Chamfer distance on all scenes
(\cref{tab:horizon}). E-D3DGS is the closest competitor on Bird, Excavator and Jeep, while 4D-GS is closer on Sunflower.
This complements RGB evaluation by testing whether the brightness trajectory explains measurements withheld from training. Further metrics and evaluation details are in the supplement.

\subsection{Reconstruction on the real multi-view rig}
\label{sec:exp_rig}

\begin{table*}[t]
  \centering
  \caption{\textbf{Real multi-view reconstruction.} Further results are in \cref{tab:rig_all}.}
  \label{tab:rig}
  \small
  \resizebox{0.96\linewidth}{!}{\resizebox{\linewidth}{!}{%
\begin{tabular}{l|ccc|ccc|ccc|ccc|ccc|ccc}
\toprule
 & \multicolumn{3}{c|}{Tube roll} & \multicolumn{3}{c|}{Kick-ups} & \multicolumn{3}{c|}{Drop toys} & \multicolumn{3}{c|}{Plant, coloured light} & \multicolumn{3}{c|}{Plant, white light} & \multicolumn{3}{c}{Fan blades} \\
Method & PSNR$\uparrow$ & SSIM$\uparrow$ & LPIPS$\downarrow$ & PSNR$\uparrow$ & SSIM$\uparrow$ & LPIPS$\downarrow$ & PSNR$\uparrow$ & SSIM$\uparrow$ & LPIPS$\downarrow$ & PSNR$\uparrow$ & SSIM$\uparrow$ & LPIPS$\downarrow$ & PSNR$\uparrow$ & SSIM$\uparrow$ & LPIPS$\downarrow$ & PSNR$\uparrow$ & SSIM$\uparrow$ & LPIPS$\downarrow$ \\
\midrule
\multicolumn{19}{l}{\textit{Full frame}} \\
Def3DGS~\cite{yang2024deformable} (RGB only) & \mo{28.18} & \mo{0.916} & \cellcolor{orange!30}\mo{0.059} & \mo{27.70} & \mo{0.931} & \cellcolor{yellow!45}\mo{0.067} & \cellcolor{yellow!45}\mo{31.54} & \cellcolor{orange!30}\mo{0.960} & \cellcolor{orange!30}\mo{0.052} & \cellcolor{orange!30}\mo{36.64} & \cellcolor{orange!30}\mo{0.938} & \cellcolor{orange!30}\mo{0.071} & \cellcolor{yellow!45}\mo{36.03} & \cellcolor{orange!30}\mo{0.946} & \cellcolor{orange!30}\mo{0.064} & \mo{30.37} & \cellcolor{orange!30}\mo{0.905} & \cellcolor{orange!30}\mo{0.107} \\
4D-GS~\cite{wu2024gaussians4d} (RGB only) & \mo{24.81} & \mo{0.880} & \mo{0.109} & \mo{25.35} & \mo{0.906} & \mo{0.108} & \mo{28.52} & \mo{0.940} & \mo{0.066} & \mo{32.09} & \mo{0.902} & \mo{0.118} & \mo{32.09} & \mo{0.914} & \mo{0.094} & \mo{27.37} & \mo{0.870} & \mo{0.147} \\
Event-4DGS~\cite{xu2025eventboosted}, evcorr events & \cellcolor{orange!30}\mo{29.90}\nanguard & \cellcolor{orange!30}\mo{0.920}\nanguard & \cellcolor{yellow!45}\mo{0.071}\nanguard & \cellcolor{yellow!45}\mo{29.70}\nanguard & \cellcolor{yellow!45}\mo{0.935}\nanguard & \mo{0.070}\nanguard & \mo{31.18}\nanguard & \mo{0.954}\nanguard & \mo{0.062}\nanguard & \cellcolor{yellow!45}\mo{35.41}\nanguard & \cellcolor{yellow!45}\mo{0.926}\nanguard & \cellcolor{yellow!45}\mo{0.086}\nanguard & \mo{35.92}\nanguard & \cellcolor{yellow!45}\mo{0.945}\nanguard & \cellcolor{yellow!45}\mo{0.076}\nanguard & \cellcolor{yellow!45}\mo{30.40}\nanguard & \mo{0.899}\nanguard & \mo{0.149}\nanguard \\
E-D3DGS~\cite{xu2025eventboosted}, evcorr events & \cellcolor{yellow!45}\mo{29.84} & \cellcolor{yellow!45}\mo{0.917} & \mo{0.075} & \cellcolor{orange!30}\mo{30.54} & \cellcolor{orange!30}\mo{0.939} & \cellcolor{orange!30}\mo{0.065} & \mo{31.22} & \cellcolor{yellow!45}\mo{0.956} & \mo{0.064} & \mo{34.28}\nanguard & \mo{0.920}\nanguard & \mo{0.099}\nanguard & \cellcolor{orange!30}\mo{36.12}\nanguard & \cellcolor{orange!30}\mo{0.946}\nanguard & \mo{0.077}\nanguard & \cellcolor{orange!30}\mo{30.72} & \cellcolor{yellow!45}\mo{0.903} & \cellcolor{yellow!45}\mo{0.144} \\
EdMCGS~\cite{wang2026edmcgs}, evcorr events & \mo{28.79} & \mo{0.904} & \mo{0.130} & \mo{27.68} & \mo{0.917} & \mo{0.115} & \cellcolor{orange!30}\mo{32.14} & \cellcolor{orange!30}\mo{0.960} & \cellcolor{yellow!45}\mo{0.055} & \mo{35.00} & \cellcolor{yellow!45}\mo{0.926} & \mo{0.148} & \mo{35.08} & \mo{0.936} & \mo{0.106} & \mo{30.32} & \mo{0.900} & \mo{0.160} \\
\textbf{Ours}, evcorr events & \cellcolor{red!25}\best{\mo{31.47}} & \cellcolor{red!25}\best{\mo{0.930}} & \cellcolor{red!25}\best{\mo{0.047}} & \cellcolor{red!25}\best{\mo{31.62}} & \cellcolor{red!25}\best{\mo{0.944}} & \cellcolor{red!25}\best{\mo{0.052}} & \cellcolor{red!25}\best{\mo{33.82}} & \cellcolor{red!25}\best{\mo{0.961}} & \cellcolor{red!25}\best{\mo{0.045}} & \cellcolor{red!25}\best{\mo{37.91}} & \cellcolor{red!25}\best{\mo{0.945}} & \cellcolor{red!25}\best{\mo{0.066}} & \cellcolor{red!25}\best{\mo{37.55}} & \cellcolor{red!25}\best{\mo{0.954}} & \cellcolor{red!25}\best{\mo{0.060}} & \cellcolor{red!25}\best{\mo{34.25}} & \cellcolor{red!25}\best{\mo{0.933}} & \cellcolor{red!25}\best{\mo{0.079}} \\
\midrule
\multicolumn{19}{l}{\textit{Moving object}} \\
Def3DGS~\cite{yang2024deformable} (RGB only) & \mo{22.21} & \mo{0.747} & \cellcolor{orange!30}\mo{0.082} & \mo{19.75} & \mo{0.705} & \cellcolor{yellow!45}\mo{0.169} & \cellcolor{yellow!45}\mo{20.51} & \cellcolor{yellow!45}\mo{0.815} & \cellcolor{yellow!45}\mo{0.107} & \cellcolor{orange!30}\mo{33.17} & \cellcolor{orange!30}\mo{0.902} & \cellcolor{orange!30}\mo{0.074} & \cellcolor{orange!30}\mo{29.95} & \mo{0.856} & \cellcolor{orange!30}\mo{0.054} & \mo{25.49} & \cellcolor{orange!30}\mo{0.788} & \cellcolor{orange!30}\mo{0.106} \\
4D-GS~\cite{wu2024gaussians4d} (RGB only) & \mo{18.82} & \mo{0.660} & \mo{0.138} & \mo{17.48} & \mo{0.626} & \mo{0.227} & \mo{18.03} & \mo{0.741} & \mo{0.131} & \mo{29.86} & \mo{0.850} & \mo{0.129} & \mo{24.81} & \mo{0.738} & \mo{0.095} & \mo{22.69} & \mo{0.709} & \cellcolor{yellow!45}\mo{0.169} \\
Event-4DGS~\cite{xu2025eventboosted}, evcorr events & \cellcolor{orange!30}\mo{24.06}\nanguard & \cellcolor{orange!30}\mo{0.764}\nanguard & \cellcolor{yellow!45}\mo{0.105}\nanguard & \cellcolor{yellow!45}\mo{21.96}\nanguard & \cellcolor{yellow!45}\mo{0.738}\nanguard & \mo{0.183}\nanguard & \mo{20.30}\nanguard & \mo{0.776}\nanguard & \mo{0.143}\nanguard & \cellcolor{yellow!45}\mo{32.11}\nanguard & \mo{0.875}\nanguard & \cellcolor{yellow!45}\mo{0.102}\nanguard & \mo{29.73}\nanguard & \cellcolor{yellow!45}\mo{0.857}\nanguard & \cellcolor{yellow!45}\mo{0.080}\nanguard & \cellcolor{yellow!45}\mo{25.59}\nanguard & \mo{0.771}\nanguard & \mo{0.176}\nanguard \\
E-D3DGS~\cite{xu2025eventboosted}, evcorr events & \cellcolor{yellow!45}\mo{24.02} & \cellcolor{yellow!45}\mo{0.759} & \mo{0.110} & \cellcolor{orange!30}\mo{22.91} & \cellcolor{orange!30}\mo{0.763} & \cellcolor{orange!30}\mo{0.162} & \mo{20.26} & \mo{0.779} & \mo{0.156} & \mo{31.28}\nanguard & \mo{0.867}\nanguard & \mo{0.120}\nanguard & \cellcolor{yellow!45}\mo{29.91}\nanguard & \cellcolor{orange!30}\mo{0.858}\nanguard & \mo{0.085}\nanguard & \cellcolor{orange!30}\mo{25.86} & \mo{0.775} & \mo{0.171} \\
EdMCGS~\cite{wang2026edmcgs}, evcorr events & \mo{23.03} & \mo{0.751} & \mo{0.175} & \mo{19.91} & \mo{0.708} & \mo{0.224} & \cellcolor{orange!30}\mo{21.18} & \cellcolor{orange!30}\mo{0.829} & \cellcolor{orange!30}\mo{0.103} & \mo{31.93} & \cellcolor{yellow!45}\mo{0.888} & \mo{0.162} & \mo{28.61} & \mo{0.836} & \mo{0.110} & \mo{25.45} & \cellcolor{yellow!45}\mo{0.777} & \mo{0.183} \\
\textbf{Ours}, evcorr events & \cellcolor{red!25}\best{\mo{25.75}} & \cellcolor{red!25}\best{\mo{0.801}} & \cellcolor{red!25}\best{\mo{0.063}} & \cellcolor{red!25}\best{\mo{24.15}} & \cellcolor{red!25}\best{\mo{0.792}} & \cellcolor{red!25}\best{\mo{0.116}} & \cellcolor{red!25}\best{\mo{23.43}} & \cellcolor{red!25}\best{\mo{0.848}} & \cellcolor{red!25}\best{\mo{0.068}} & \cellcolor{red!25}\best{\mo{34.84}} & \cellcolor{red!25}\best{\mo{0.920}} & \cellcolor{red!25}\best{\mo{0.066}} & \cellcolor{red!25}\best{\mo{32.27}} & \cellcolor{red!25}\best{\mo{0.901}} & \cellcolor{red!25}\best{\mo{0.047}} & \cellcolor{red!25}\best{\mo{30.17}} & \cellcolor{red!25}\best{\mo{0.876}} & \cellcolor{red!25}\best{\mo{0.072}} \\
\bottomrule
\end{tabular}%
}
}
  \vspace{-2mm}
  \vspace{-2mm}
\end{table*}

\begin{figure*}[tp]
  \centering
  \resizebox{\linewidth}{!}{
\providecommand{\rvt}{0.0678\linewidth}
\providecommand{\rvcell}[2]{\begin{tikzpicture}\node[inner sep=0pt](i){#1};\node[anchor=south east,inner sep=0.6pt,fill=black,fill opacity=0.55,text opacity=1,text=white,font=\fontsize{5}{6}\selectfont] at (i.south east){#2};\end{tikzpicture}}
\providecommand{\rvquad}[8]{{\renewcommand{\arraystretch}{0}\setlength{\tabcolsep}{0pt}\begin{tabular}{@{}c@{\hspace{0.5pt}}c@{}}\rvcell{#1}{#2}&\rvcell{#3}{#4}\\[0.5pt]\rvcell{#5}{#6}&\rvcell{#7}{#8}\end{tabular}}}
\setlength{\tabcolsep}{0pt}\renewcommand{\arraystretch}{1}
\begin{tabular}{@{}c@{\hspace{1.2pt}}c@{\hspace{1.2pt}}c@{\hspace{1.2pt}}c@{\hspace{1.2pt}}c@{\hspace{1.2pt}}c@{}}
\scriptsize GT + events & \scriptsize \textbf{\method} & \scriptsize Def3DGS (RGB) & \scriptsize 4D-GS (RGB) & \scriptsize E-D3DGS & \scriptsize EdMCGS \\[-1pt]
\multicolumn{6}{@{}l}{\scriptsize\textbf{Fan blades}, held-out instant $t{=}0.21$\,s into the clip} \\[-0.5pt]
\rvquad
  {\includegraphics[width=\rvt]{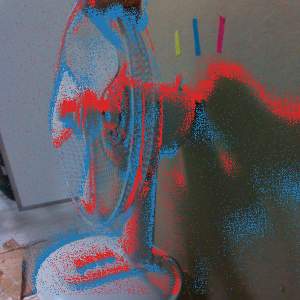}}{}
  {\includegraphics[width=\rvt]{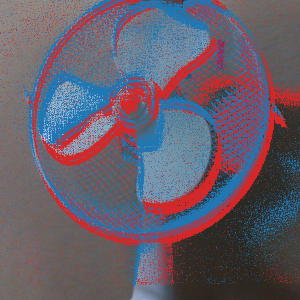}}{}
  {\includegraphics[width=\rvt]{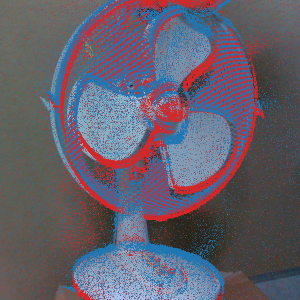}}{}
  {\includegraphics[width=\rvt]{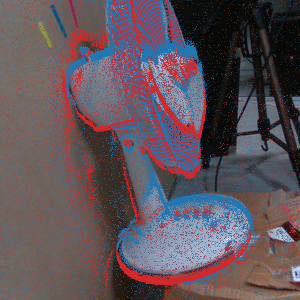}}{} & \rvquad
  {\includegraphics[width=\rvt]{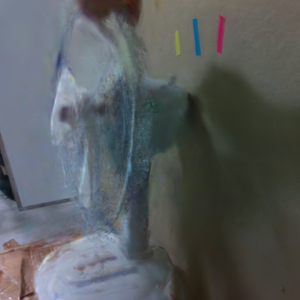}}{27.31}
  {\includegraphics[width=\rvt]{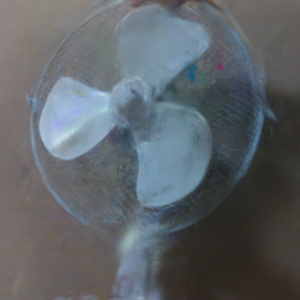}}{25.50}
  {\includegraphics[width=\rvt]{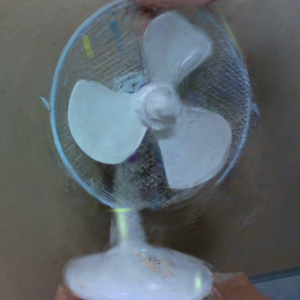}}{24.22}
  {\includegraphics[width=\rvt]{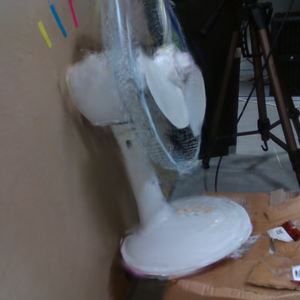}}{24.60} & \rvquad
  {\includegraphics[width=\rvt]{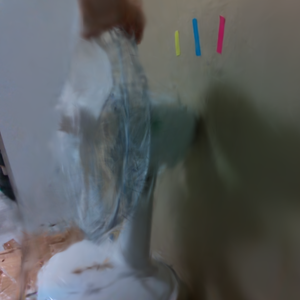}}{24.31}
  {\includegraphics[width=\rvt]{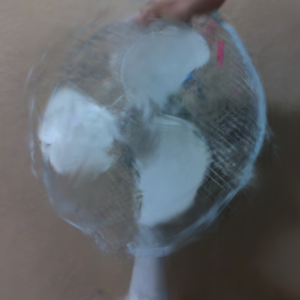}}{21.71}
  {\includegraphics[width=\rvt]{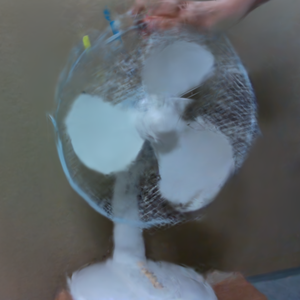}}{17.97}
  {\includegraphics[width=\rvt]{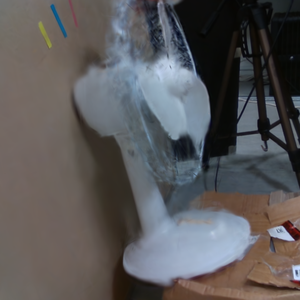}}{18.89} & \rvquad
  {\includegraphics[width=\rvt]{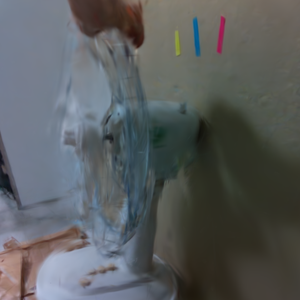}}{21.92}
  {\includegraphics[width=\rvt]{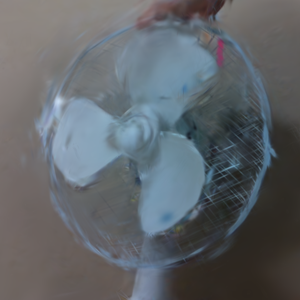}}{19.58}
  {\includegraphics[width=\rvt]{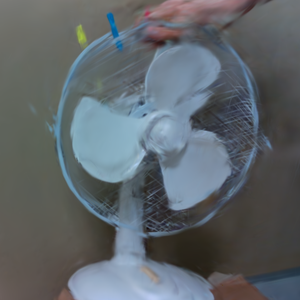}}{16.82}
  {\includegraphics[width=\rvt]{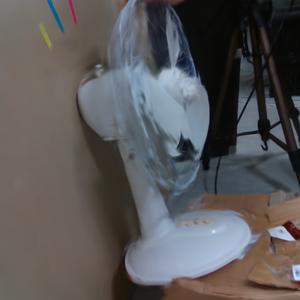}}{17.49} & \rvquad
  {\includegraphics[width=\rvt]{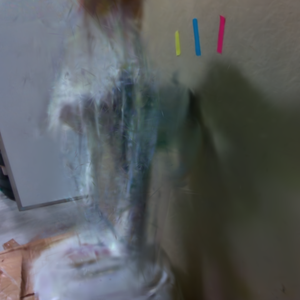}}{25.53}
  {\includegraphics[width=\rvt]{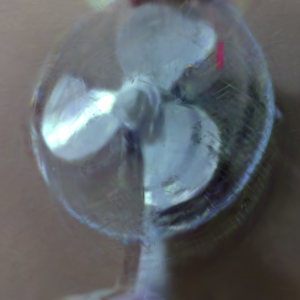}}{21.88}
  {\includegraphics[width=\rvt]{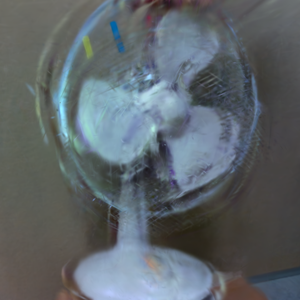}}{20.11}
  {\includegraphics[width=\rvt]{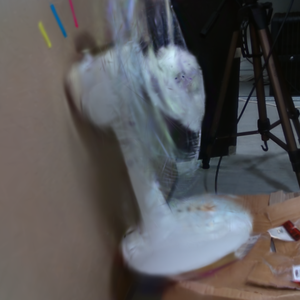}}{23.53} & \rvquad
  {\includegraphics[width=\rvt]{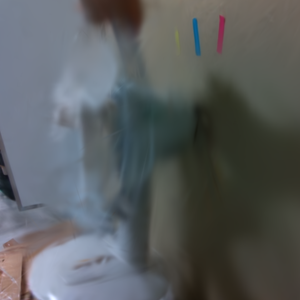}}{25.84}
  {\includegraphics[width=\rvt]{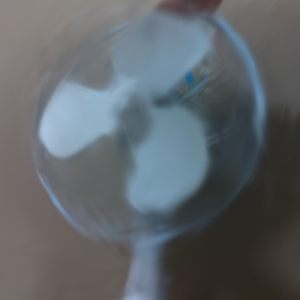}}{24.51}
  {\includegraphics[width=\rvt]{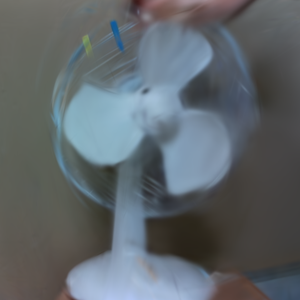}}{21.65}
  {\includegraphics[width=\rvt]{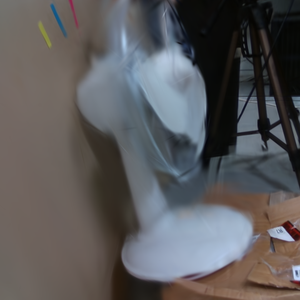}}{20.27} \\[2pt]
\multicolumn{6}{@{}l}{\scriptsize\textbf{Kick-ups}, held-out instant $t{=}0.71$\,s into the clip} \\[-0.5pt]
\rvquad
  {\includegraphics[width=\rvt]{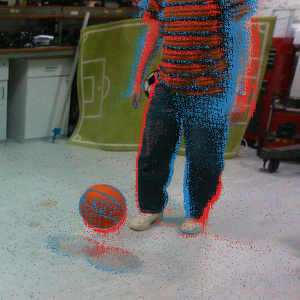}}{}
  {\includegraphics[width=\rvt]{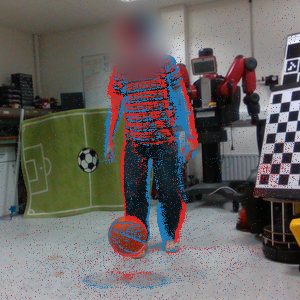}}{}
  {\includegraphics[width=\rvt]{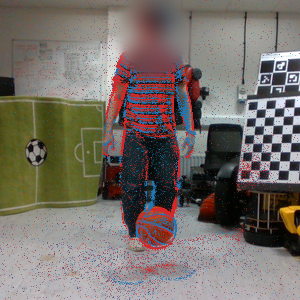}}{}
  {\includegraphics[width=\rvt]{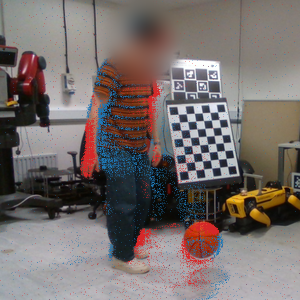}}{} & \rvquad
  {\includegraphics[width=\rvt]{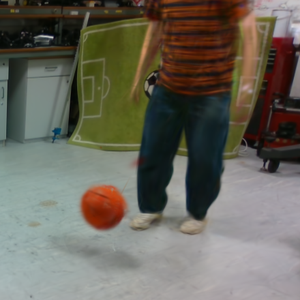}}{25.83}
  {\includegraphics[width=\rvt]{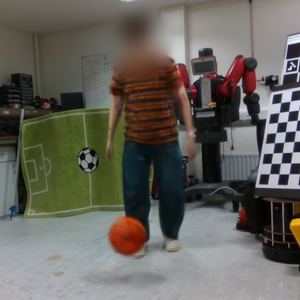}}{27.56}
  {\includegraphics[width=\rvt]{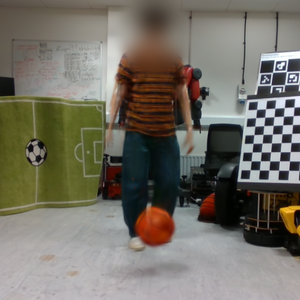}}{27.05}
  {\includegraphics[width=\rvt]{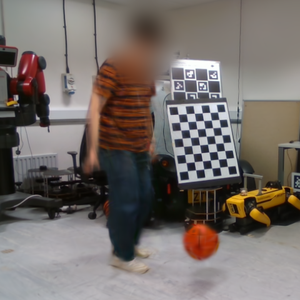}}{25.92} & \rvquad
  {\includegraphics[width=\rvt]{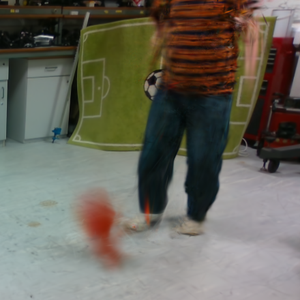}}{20.25}
  {\includegraphics[width=\rvt]{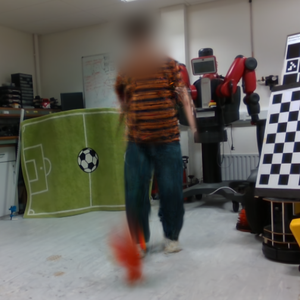}}{19.76}
  {\includegraphics[width=\rvt]{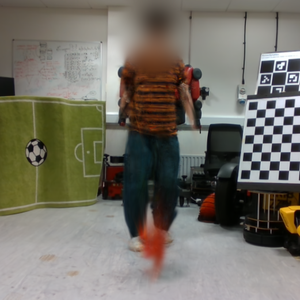}}{19.20}
  {\includegraphics[width=\rvt]{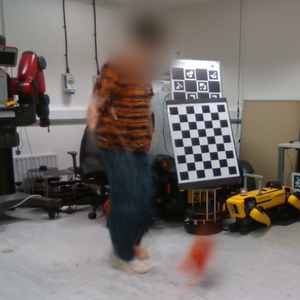}}{20.62} & \rvquad
  {\includegraphics[width=\rvt]{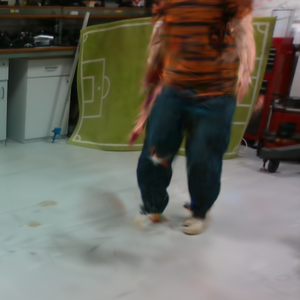}}{19.12}
  {\includegraphics[width=\rvt]{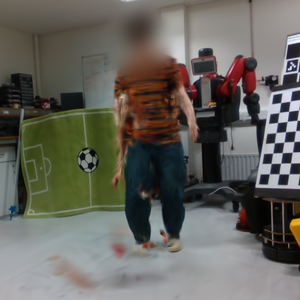}}{18.33}
  {\includegraphics[width=\rvt]{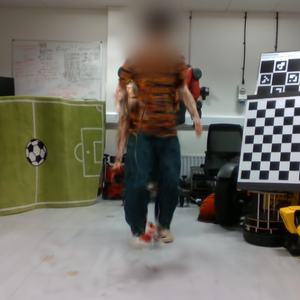}}{17.64}
  {\includegraphics[width=\rvt]{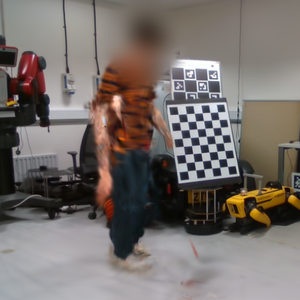}}{16.94} & \rvquad
  {\includegraphics[width=\rvt]{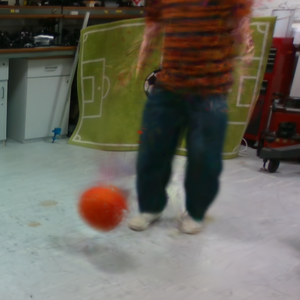}}{23.75}
  {\includegraphics[width=\rvt]{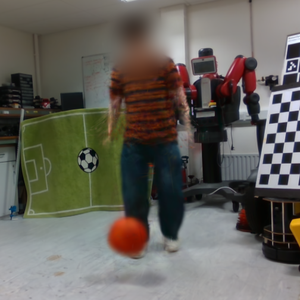}}{25.76}
  {\includegraphics[width=\rvt]{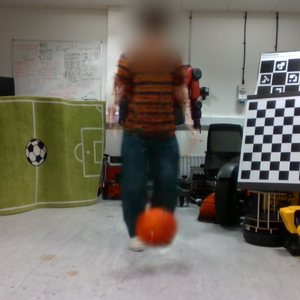}}{24.43}
  {\includegraphics[width=\rvt]{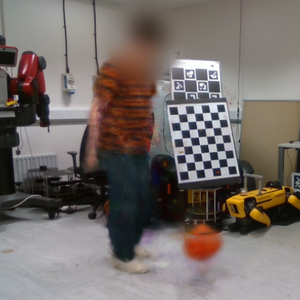}}{24.40} & \rvquad
  {\includegraphics[width=\rvt]{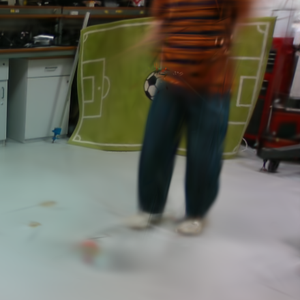}}{19.21}
  {\includegraphics[width=\rvt]{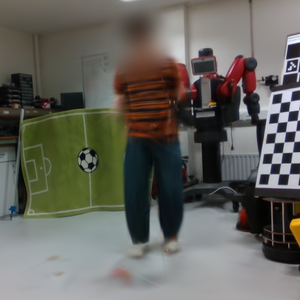}}{19.51}
  {\includegraphics[width=\rvt]{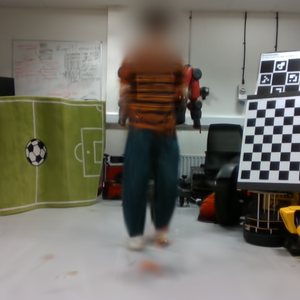}}{19.32}
  {\includegraphics[width=\rvt]{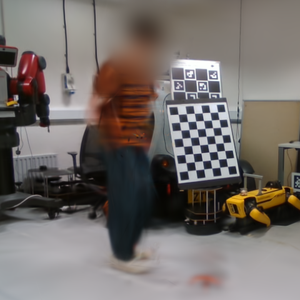}}{20.01} \\[2pt]
\end{tabular}
}
  \vspace{-2mm}
  \caption{\textbf{Real multi-view reconstruction.} Values in corners give object PSNR.}
  \label{fig:rig_views}
\end{figure*}

The rig tests whether event supervision remains useful across different viewpoints, optical centres and independently
timed sensors. On moving-object PSNR, E-D3DGS is the closest baseline on Kick-ups, EdMCGS on Drop toys and Event-4DGS
on Tube roll (\cref{tab:rig}). All three improve on RGB-only 4D-GS in these clips, consistent with events supplying
motion information between sparse frames. Def3DGS is the most competitive baseline on the plants, particularly in
LPIPS.

Legato-GS achieves the best moving-object PSNR across the six clips, with its clearest separation on Fan blades.
Fast rotation and changes in the direction of rolling objects are difficult to infer from sparse RGB endpoints alone.
Event counts supply additional evidence, but can hide the order of opposing brightness changes. Our event-time constraints
and local Gaussians are designed to recover this intermediate motion, while the shared scene and camera-specific sensor
models incorporate measurements from the different viewpoints. The selected examples in \cref{fig:rig_views} illustrate
reconstruction across cameras. Further results and seed details are in the supplement.

\subsection{Event supervision and component ablations}
\label{sec:exp_routes}\label{sec:exp_async}\label{sec:exp_ablation}

\begin{table}[t]
  \centering
  \caption{\textbf{Event supervision at 2.5\,fps.} PSNR in dB. Route and matched component changes use fixed-sensor and full-method controls, respectively. RGB-only and full configurations differ. See \cref{tab:ablation,tab:binned}.}
  \label{tab:ablation_core}
  \scriptsize
  \renewcommand{\arraystretch}{0.88}
  \resizebox{\linewidth}{!}{
\begin{tabular}{lcc}
\toprule
Configuration & PSNR & Obj. PSNR \\
\midrule
\multicolumn{3}{l}{\textit{System comparison, four scenes}} \\
RGB only & 28.21 & 21.77 \\
\textbf{Full method} & 31.93 & 26.12 \\
\midrule
\multicolumn{3}{l}{\textit{Event objective, two scenes}} \\
Fixed-sensor control & 31.87 & 26.24 \\
Count integrals$^{\dagger}$ & 31.13 & 25.34 \\
\midrule
\multicolumn{3}{l}{\textit{Event-gradient routes, four scenes}} \\
Change against fixed-sensor control & $\Delta$PSNR & $\Delta$Obj. \\
$-$ motion & -0.56 & -1.22 \\
$-$ colour & -0.38 & -0.24 \\
$-$ time-local Gaussians & -0.05 & -0.19 \\
\midrule
\multicolumn{3}{l}{\textit{Matched changes against the full method, two scenes}} \\
$-$ per-event crossing loss & +0.03 & -0.23 \\
$-$ event-time Gaussians & -0.87 & -0.96 \\
Fixed sensor & -0.75 & -0.32 \\
\bottomrule
\end{tabular}
}
\end{table}

The full system improves on the RGB-only configuration across the scenes (\cref{tab:ablation_core}). Replacing
per-event and quiet-pixel supervision with count integrals reduces full-frame and object PSNR on Bird and Excavator. Counts constrain net brightness change over an interval, whereas the event-level
terms also constrain the crossings and quiet periods within it. The comparison supports their combined contribution
alongside the count and contrast objectives retained in both settings. The complete interval sweep is in
\cref{fig:binned,tab:binned}.
Removing event-time Gaussians reduces full-frame and moving-object quality on both tested scenes
(\cref{tab:ablation_core}), the largest effect among the matched components, showing the benefit of local scene
adjustments beyond the shared motion. Removing the per-event crossing loss leaves full-frame PSNR and SSIM unchanged but
lowers moving-object SSIM and PSNR between RGB frames, consistent with individual event times constraining the
trajectory where frames are missing. The fixed-sensor comparison further supports learning the sensor response and
thresholds to relate rendered brightness to the event measurements.

\section{Conclusion}
\label{sec:conclusion}

\method reconstructs dynamic scenes from sparse RGB and asynchronous events. Its per-event objective refines motion,
colour and time-local Gaussians, while a learned sensor relates rendered brightness to events. Experiments show improved reconstruction and withheld-event prediction. Where interval-based event supervision trades appearance for motion, per-event supervision improves both,
and on our multiview rig it gives the best moving-object PSNR on all six sequences.

\clearpage
{
    \small
    \bibliographystyle{ieeenat_fullname}
    \bibliography{refs}
}

\IfFileExists{sections/supplement.tex}{
\clearpage
\renewcommand{\floatpagefraction}{0.65}
\renewcommand{\dblfloatpagefraction}{0.65}
\setcounter{dbltopnumber}{4}
\setcounter{totalnumber}{5}
\maketitlesupplementary
\appendix
\renewcommand{\lowseed}[1]{}
\nocite{kim2023cbmnet,lin2024gaussianflow,miazga2026beyond,tulyakov2021timelens,wang2025vggt,wang2026vggtomega,zhang2026megaflow}
\IfFileExists{tables/supp_patch_macros.tex}{
\valdef{q5@n}{4}
\valdef{q5@edge@n}{3}
\valdef{q5@edge@names}{Bird, Jeep, Sunflower}
\valdef{q5@noedge@names}{Excavator}
\valdef{q5@sev@min}{0.41}
\valdef{q5@sev@max}{0.46}
\valdef{q5@ratio@min}{0.62}
\valdef{q5@ratio@max}{0.76}
\valdef{q5@cgrid@floor}{0.08}
\valdef{q5@cneed@min}{0.062}
\valdef{q5@cneed@max}{0.068}
\valdef{q5@shareb@min}{89}
\valdef{q5@shareb@max}{101}
\valdef{q5@ratiox@min}{1.01}
\valdef{q5@ratiox@max}{1.02}
\valdef{q5@bird@d}{0.0219}
\valdef{q5@bird@dx}{0.0024}
\valdef{q5@bird@lnnR1}{0.251}
\valdef{q5@bird@lnnR2}{0.272}
\valdef{q5@bird@lnnR2x}{0.253}
\valdef{q5@excavator@d}{0.0023}
\valdef{q5@excavator@dx}{0.0023}
\valdef{q5@excavator@lnnR1}{0.322}
\valdef{q5@excavator@lnnR2}{0.324}
\valdef{q5@excavator@lnnR2x}{0.324}
\valdef{q5@jeep@d}{0.0151}
\valdef{q5@jeep@dx}{0.0032}
\valdef{q5@jeep@lnnR1}{0.236}
\valdef{q5@jeep@lnnR2}{0.251}
\valdef{q5@jeep@lnnR2x}{0.239}
\valdef{q5@sunflower@d}{0.0090}
\valdef{q5@sunflower@dx}{0.0011}
\valdef{q5@sunflower@lnnR1}{0.222}
\valdef{q5@sunflower@lnnR2}{0.231}
\valdef{q5@sunflower@lnnR2x}{0.223}
\valdef{q5@dx@worse}{4}
\valdef{q5@dxrel@min}{0.5}
\valdef{q5@dxrel@max}{1.3}
\valdef{q5@clcal@min}{0.69}
\valdef{q5@clcal@max}{0.75}
\valdef{heldcam@ssim@min}{0.45}
\valdef{heldcam@ssim@max}{0.70}
\valdef{heldcam@refssim@min}{0.88}
\valdef{heldcam@refssim@max}{0.95}
\valdef{heldcam@nclips}{3}
\valdef{heldcam@seengap@max}{0.3}
\valdef{evsplit@mono@appin@min}{1.5}
\valdef{evsplit@mono@appin@max}{3.2}
\valdef{evsplit@mono@n}{8}
\valdef{evsplit@rig@appin@min}{0.5}
\valdef{evsplit@rig@appin@max}{2.1}
\valdef{evsplit@rig@n}{6}
\valdef{evsplit@covgain@max}{0.2}
}{}

\section*{Overview of supplementary material}

This supplement provides further details of the dataset, evaluation protocol and Legato-GS. It describes the
real-event datasets and baseline implementations in \cref{sec:supp_datasets,sec:supp_protocol}, the method and sensor
calibration in \cref{sec:supp_method,sec:supp_sensor}, and additional reconstruction results and the multiview rig in
\cref{sec:supp_exp_extended,sec:supp_additional_results,sec:supp_rig}. Motion evaluation, event-supervision comparisons,
qualitative results and further ablations are presented in \cref{sec:supp_motion,sec:supp_noevents,sec:supp_further_results,sec:supp_review}.

We encourage readers to view the five supplementary videos alongside these results. Each shows a short clip from a
sequence used to train the method. Three videos show our multiview rig scenes with a windy plant, fast fan blades and
slow fan blades. They show the input RGB, events and reconstructions from all four cameras, with labels indicating the
times and test frames. The other two videos show the single-pair Sunflower and Jeep scenes. The videos complement the
quantitative comparisons with a view of the reconstructed motion over time.

\section{Event dataset comparison}
\label{sec:supp_datasets}

Our dataset provides real, high-resolution RGB and asynchronous event observations of dynamic scenes from four calibrated RGB--event camera pairs. Unlike single-view benchmarks, it captures simultaneous measurements from multiple viewpoints, with independently positioned RGB and event optical centres.

\Cref{tab:datasets} compares our dataset with existing real event-based reconstruction datasets in terms of sensor configuration, resolution, synchronisation, and evaluation protocols. Further details of the acquisition system, calibration procedure, and evaluation sequences are provided in \cref{sec:supp_rig}.

\begin{table*}[t]
  \centering
  \caption{\textbf{Real event datasets for dynamic reconstruction.}
  Comparison of sensor configurations, spatial resolution,
  synchronisation, and evaluation protocols.
  RGB and Ev.\ denote simultaneous camera counts;
  Dyn.\ indicates support for dynamic-scene reconstruction;
  V, T, and Q denote held-out-view, held-out-time, and
  qualitative evaluation, respectively.
  Ann.\ denotes an announced release with no available download.
  $^{c}$Hardware-synchronised cameras with RGB frames
  resampled using EDI.
  $^{d}$DAVIS 346 resolution~\cite{rudnev2023eventnerf}.
  Resolutions refer to recorded data before training-time downsampling.}
  \label{tab:datasets}
  \scriptsize
  \setlength{\tabcolsep}{2.6pt}
  \resizebox{\linewidth}{!}{%
  \begin{tabular}{@{}llccccllllcccc@{}}
    \toprule
    Dataset & Data & Dyn. & RGB & Ev. & Col.\ ev. &
    Pairing & Poses & Sync & Scenes &
    Res.\ RGB\,/\,ev. & RGB fps & Test & Pub. \\
    \midrule
    E-D3DGS real~\cite{xu2025eventboosted}
      & R & \dy & 1 & 1 & -- & beam splitter & --
      & HW trigger & 4
      & 1440$\times$1080\,/\,1280$\times$720
      & -- & T & \dy \\

    FastEventDGS real~\cite{dai2026fasteventdgs}
      & R & \dy & 1 & 1 & -- & -- & mocap
      & -- & 2 & 945$\times$649
      & 10 & Q & \dy \\

    Ev4DGS real~\cite{nakabayashi2025ev4dgs}
      & R & -- & 1 & 1 & \dn & side by side
      & checkerboard & flash & 1
      & --\,/\,346$\times$260$^{d}$
      & -- & V & ann. \\

    CoFED (STD-GS)~\cite{zhou2025stdgs}
      & R & \dy & 1 & 1 & -- & beam splitter
      & -- & HW trigger & 55
      & 1200$\times$624
      & -- & -- & -- \\

    \midrule

    Dyn.\ EventNeRF real~\cite{rudnev2025dynamiceventnerf}
      & R & \dy & 6 & 6 & \dy & same sensor
      & calibrated & HW$^{c}$ & 16
      & 346$\times$260$^{d}$
      & 5 & V & \dy \\

    4D E-SloMo~\cite{xu2026esloomo}
      & R & \dy & 3 & 2 & -- & RGB or events
      & calibrated & HW trigger & 6
      & 1280$\times$720
      & 30 & T & \dn \\

    \midrule

    \rowcolor{blue!8}
    \textbf{Ours}
      & R & \dy & 4 & 4 & \dn
      & side-by-side pairs
      & calib.\,+\,board
      & independent; clapper
      & 6
      & 1920$\times$1080\,/\,1280$\times$720
      & 30 & T & Upon Acceptance \\

    \bottomrule
  \end{tabular}}
\end{table*}

\section{Evaluation protocol and baseline implementation}
\label{sec:supp_protocol}

We evaluate reconstruction quality and temporal consistency using
held-out RGB frames and event measurements excluded from training.
In addition to standard image-quality metrics, we assess the
reconstructed brightness trajectories through forward event simulation
and the recovered motion through optical flow and feature tracking.
All methods are evaluated using the same data splits, camera poses,
and evaluation procedures, with event-based methods receiving the
same registered event streams.

\subsection{Reconstruction evaluation}

\paragraph{Held-out observations.}
We train on sparsely sampled RGB frames and evaluate on the remaining
frames of each sequence. Events within $\pm10$\,ms of every test-frame
timestamp are excluded from training for all event-based methods.
The single-pair benchmark uses the registered RGB--event streams
and camera poses described in \cref{sec:exp_data}, while the
multiview benchmark uses the calibrated observations and event
registration detailed in \cref{sec:supp_rig}.

\paragraph{Image-quality metrics.}
We report PSNR, SSIM, and LPIPS over the full image and moving-object
regions. For the single-pair scenes, moving-object masks are obtained using SAM\,2.1 video
propagation from click prompts on keyframes. On the rig, the reported results use fixed rules applied per camera.
For five clips, the moving region includes pixels whose intensity differs by more than 25 grey levels from the
per-pixel temporal median, followed by a $3{\times}3$ opening, a 5\,px dilation and removal of components smaller
than 200 pixels. Orange pixels inside the moving region are added for Tube roll. For Plant under coloured light,
training-event activity within 50\,ms of the frame is mapped to the RGB view, smoothed and thresholded, followed by
the same opening, dilation and size rule. The masks are fixed before evaluation, recorded with their hashes and never
used for training. We also evaluate the rig reconstructions with SAM\,2.1 masks as a separate comparison
(\cref{tab:rig_sam_check,fig:rig_sam_check}).

Object PSNR and SSIM are computed over the masked pixels, while
object LPIPS uses a padded bounding box around the moving-object
mask. The same evaluation masks are used for every method.

\subsection{Withheld-event prediction}

\paragraph{Forward event simulation.}
To assess whether reconstructed scenes explain brightness changes
between RGB observations, we simulate events from the learned
continuous-time scene and compare them with real events withheld
from training.

For 20 held-out RGB frames per scene, we evaluate the event window
$[t_f-10,\,t_f+10)$\,ms centred at each test-frame timestamp $t_f$.
The learned scene is rendered using the TIDES tangent
pass~\cite{thirgood2026tides} at 2\,ms intervals, providing
brightness values and their temporal derivatives. These define
a continuous brightness signal through cubic Hermite interpolation
(\cref{eq:hermite}).

A contrast-threshold comparator generates predicted events from
this signal. Threshold crossings are located by partitioning each
cubic at its stationary points and applying bisection within the
resulting monotonic intervals.

The comparator reference of each pixel is initialised using its
last recorded event in the 50\,ms preceding the evaluation window,
with the rendered brightness trajectory used for the intervening
period. Event emission requires $\alpha\geq0.5$.

To account for differences in predicted event rates, one comparator
threshold is calibrated per reconstruction run using training-event
windows 20--40\,ms before the test frames. The threshold is selected
to match simulated and observed event counts by log-linear
interpolation over $C\in\{0.08,\ldots,0.36\}$ and is then fixed
for evaluation on the withheld windows.

This evaluation uses independently simulated threshold crossings
rather than the training-time per-event objective. In particular,
the denser renders and TIDES-derived temporal derivatives provide
a separate assessment of the brightness trajectories recovered
by each reconstruction method.

\paragraph{Spatiotemporal event metrics.}
Following TIDES~\cite{thirgood2026tides}, we compare events in
motion-scaled spatiotemporal coordinates $(x,y,vt)$, where spatial
coordinates are measured in pixels, time in seconds, and
$v=200$\,px/s. Thus, a temporal difference of 1\,ms corresponds
to 0.2\,px in the comparison space.

For each real event, we find the nearest predicted event of the
same polarity, and vice versa. The nearest-neighbour distance $d$
is bounded using
\[
g(d)=1-\exp(-d^2/\sigma^2),
\qquad \sigma=3\,\mathrm{px}.
\]
The symmetric distance, referred to as Chamfer distance in the
main paper, is
\[
D_{\mathrm{Chamfer}}=
\frac{1}{2}
\left(
\overline{g}_{\mathrm{real}\rightarrow\mathrm{pred}}
+
\overline{g}_{\mathrm{pred}\rightarrow\mathrm{real}}
\right),
\]
where each term averages the bounded nearest-neighbour distances
over the corresponding event set, combining ON and OFF events
while matching polarities separately.

The metric is computed independently for each withheld window
and averaged across the 20 windows. It lies in $[0,1]$, with
lower values indicating better agreement.

We additionally report bidirectional event coverage, measured
as the area under the coverage curve for tolerances
$\epsilon\in\{1,2,3,5,8\}$\,px, and event-support F1 at a
1\,px spatial tolerance.

Brightness-change consistency is evaluated using the sign
agreement of the window integral. For pixels satisfying
$|N^+-N^-|\geq2$, we compare the sign of the rendered
log-brightness change with that of
$\Cp N^+-\Cn N^-$ over the withheld interval.
This metric is evaluated over the withheld windows of
66--76 test frames per scene.

The extended event-prediction results, including bootstrap
confidence intervals, are reported in \cref{tab:heldout_full}.

\subsection{Motion evaluation}

We complement image-quality and event-prediction metrics with
measurements of temporal motion consistency. These evaluations
compare reconstructed motion with motion estimated from held-out
RGB frames, rather than requiring ground-truth 3D trajectories.

\paragraph{Optical-flow agreement.}
We evaluate consecutive held-out frame pairs within each RGB
training gap on the single-pair benchmark and multiview rig.

For each pair, optical flow is estimated independently between
the two rendered images and between the corresponding real RGB
frames using OpenCV DIS optical flow with the medium preset.

Endpoint disagreement is averaged over the moving-object
evaluation mask dilated by 15\,px. We report this metric for
frame pairs containing the mid-gap frame and additionally
evaluate the same image pairs using Farneback flow.

Because flow computed from real RGB frames is itself an estimate,
these measurements quantify agreement with observed image motion
rather than error against ground-truth trajectories.

\paragraph{Feature-track consistency.}
We also evaluate temporal coherence through feature tracking.
Up to 400 Shi--Tomasi corners are initialised on the real frame
at the first held-out timestamp of each training gap, restricted
to the moving-object mask.

Pyramidal Lucas--Kanade tracking with a $21\times21$ window
and three pyramid levels propagates these points through the
real frames. Tracks failing a 1\,px forward--backward
consistency check are discarded.

The same initial points are tracked independently through
the rendered frames. A lost track in the rendered sequence
remains at its last estimated position and continues to
contribute to the error.

Track drift is measured as the distance between corresponding
real-frame and rendered-frame track positions. We report the
median drift at the mid-gap frame and at the final held-out
frame of each training gap.

\paragraph{Event-warping consistency.}
We additionally evaluate the rendered motion field through
event alignment without an external optical-flow teacher.

At reference time $t_f$, the flow of each pixel is taken from
the screen-space velocity of its dominant Gaussian contributor,
defined as the Gaussian at which accumulated transmittance
first falls below 0.5.

An event at time $t_e$ is warped towards $t_f$ using
\[
\mathbf{x}'=
\mathbf{x}+\mathbf{F}(\mathbf{x})(t_f-t_e).
\]

Warped events are splatted bilinearly and smoothed with a
Gaussian kernel of $\sigma=1$\,px, keeping positive and
negative polarities separate.

We report the flow-warping loss ratio (FWL)~\cite{stoffregen2020reducing},
\[
\mathrm{FWL}=
\frac{\operatorname{Var}(\mathrm{IWE}_{\mathrm{warp}})}
{\operatorname{Var}(\mathrm{IWE})},
\]
where IWE denotes the image of warped events.
The metric is evaluated exclusively on withheld
$\pm10$\,ms event windows.

\subsection{Baseline implementations}

\paragraph{Training configurations.}
We compare against RGB-only Def3DGS~\cite{yang2024deformable}
and 4D-GS~\cite{wu2024gaussians4d}, and event-guided
E-D3DGS~\cite{xu2025eventboosted}, Event-4DGS,
EdMCGS~\cite{wang2026edmcgs}, and ERF-GS~\cite{bai2026erfgs}.

Each method follows its released training recipe, with
the adaptations necessary for the real datasets described
below. The Event-4DGS comparison uses the released
E-D3DGS implementation with threshold learning and
dynamic--static decomposition disabled. ERF-GS uses its released configuration with co-located views on the single-pair scenes and disjoint views on the rig.

\Cref{tab:baseline_settings} summarises the training
configurations and iteration counts used in the experiments.

\begin{table}[t]
  \centering
  \caption{\textbf{Baseline training configurations.}
  Training recipes and iteration counts used in the reported
  experiments. All methods share the same RGB observations,
  camera poses, and evaluation protocol; event-based methods
  additionally use the same registered event streams.
  Method-specific training schedules follow their released
  implementations, with adaptations described in the text.}
  \label{tab:baseline_settings}
  \footnotesize
  \setlength{\tabcolsep}{3pt}
  \begin{tabular}{@{}lllr@{}}
    \toprule
    Method & Input & Training recipe & Iter. \\
    \midrule
    Def3DGS~\cite{yang2024deformable}
      & RGB & real-scene command & 20k \\
    4D-GS~\cite{wu2024gaussians4d}
      & RGB & HyperNeRF config. & 3k\,+\,27k \\
    E-D3DGS~\cite{xu2025eventboosted}
      & RGB\,+\,ev. & real-scene config. & 30k \\
    Event-4DGS~\cite{xu2025eventboosted}
      & RGB\,+\,ev. & E-D3DGS, two switches off & 30k \\
    EdMCGS~\cite{wang2026edmcgs}
      & RGB\,+\,ev. & real-scene command & 40k \\
    ERF-GS~\cite{bai2026erfgs}
      & RGB\,+\,ev. & released configuration & 3k\,+\,14k \\
    \midrule
    \method
      & RGB\,+\,ev. & \cref{sec:impl} & 30k \\
    \bottomrule
  \end{tabular}
\end{table}

\paragraph{Single-pair baseline adaptations.}
We use the official baseline implementations with the
adjustments required to support the real benchmark data.

For E-D3DGS, these address temporal input scaling,
image-resolution assumptions, and camera-format handling.
The original dense per-interval threshold storage is
replaced with sparse storage, which is equivalent because
entries without events receive zero gradient.
Noise injection into event-count maps is disabled for
recorded real events.

For EdMCGS, we correct syntax and missing-function
issues in the released implementation and follow its
real-data configuration, which disables the Markov
transition. The reported results use completed training runs.

All event-based methods receive the same registered events,
training-frame pose interpolation, and evaluation protocol.

\paragraph{Multiview baseline adaptations.}
The original E-D3DGS implementation is designed for a
single RGB--event camera pair. For evaluation on our
multiview dataset, we adapt it to reconstruct a shared
scene from the available cameras.

Events are mapped to the RGB grid through a virtual
beam-splitter representation, duplicate points are
merged after dynamic decomposition, and events are
sampled separately for each camera.

The RGB-only baselines use the same calibrated RGB
training frames and evaluation poses.

\paragraph{Numerical stability.}
On the two Plant sequences, the released E-D3DGS
implementation encountered non-finite updates during
training. We report reruns with a non-finite-step guard
that skips or zeros invalid updates without changing
the remaining training configuration.

Event-4DGS uses the same guard across the multiview
experiments; its activation was confirmed in a preliminary
training check.

The released ERF-GS runs diverged to NaN on Bird and Sunflower at 2.5 and 1.25\,fps, and on Jeep at 5\,fps. These cells are shown as ``--''.

Results using this guard are marked $^{\ddagger}$
in \cref{tab:rig,tab:rig_all}. The original E-D3DGS
runs are retained in \cref{tab:rig_all} for completeness.

\paragraph{Comparison scope.}
Our quantitative comparisons focus on Gaussian-splatting
methods evaluated with sparse RGB and, where applicable,
event observations. Event-only reconstruction methods
operate under different input conditions, while ray-based
NeRF approaches use a different rendering formulation.

We therefore evaluate methods sharing the Gaussian
representation and image-based rasterisation relevant to
the proposed event-supervision framework.

\section{Method details}
\label{sec:supp_method}

\IfFileExists{tables/motion_macros.tex}{
\valdef{motion@mono@def3dgs@epe}{12.93}
\valdef{motion@mono@def3dgs@mid}{10.44}
\valdef{motion@mono@def3dgs@end}{22.12}
\valdef{motion@mono@def3dgs@full}{12.77}
\valdef{motion@roll@def3dgs@epe}{3.65}
\valdef{motion@roll@def3dgs@mid}{2.63}
\valdef{motion@k21@def3dgs@epe}{5.18}
\valdef{motion@k21@def3dgs@mid}{3.04}
\valdef{motion@dt64b@def3dgs@epe}{6.54}
\valdef{motion@dt64b@def3dgs@mid}{2.85}
\valdef{motion@w61@def3dgs@epe}{3.44}
\valdef{motion@w61@def3dgs@mid}{2.27}
\valdef{motion@w16@def3dgs@epe}{1.77}
\valdef{motion@w16@def3dgs@mid}{1.65}
\valdef{motion@fb16@def3dgs@epe}{4.39}
\valdef{motion@fb16@def3dgs@mid}{2.47}
\valdef{motion@mono@4dgs@epe}{4.01}
\valdef{motion@mono@4dgs@mid}{4.74}
\valdef{motion@mono@4dgs@end}{4.74}
\valdef{motion@mono@4dgs@full}{2.67}
\valdef{motion@roll@4dgs@epe}{6.47}
\valdef{motion@roll@4dgs@mid}{5.81}
\valdef{motion@k21@4dgs@epe}{8.01}
\valdef{motion@k21@4dgs@mid}{6.31}
\valdef{motion@dt64b@4dgs@epe}{7.97}
\valdef{motion@dt64b@4dgs@mid}{4.36}
\valdef{motion@w61@4dgs@epe}{5.05}
\valdef{motion@w61@4dgs@mid}{3.69}
\valdef{motion@w16@4dgs@epe}{2.57}
\valdef{motion@w16@4dgs@mid}{2.87}
\valdef{motion@fb16@4dgs@epe}{6.92}
\valdef{motion@fb16@4dgs@mid}{7.43}
\valdef{motion@mono@ours_rgb@epe}{7.53}
\valdef{motion@mono@ours_rgb@mid}{5.37}
\valdef{motion@mono@ours_rgb@end}{6.15}
\valdef{motion@mono@ours_rgb@full}{7.51}
\valdef{motion@roll@ours_rgb@epe}{7.26}
\valdef{motion@roll@ours_rgb@mid}{8.67}
\valdef{motion@k21@ours_rgb@epe}{5.63}
\valdef{motion@k21@ours_rgb@mid}{3.59}
\valdef{motion@dt64b@ours_rgb@epe}{8.74}
\valdef{motion@dt64b@ours_rgb@mid}{5.99}
\valdef{motion@w61@ours_rgb@epe}{4.71}
\valdef{motion@w61@ours_rgb@mid}{3.47}
\valdef{motion@w16@ours_rgb@epe}{2.90}
\valdef{motion@w16@ours_rgb@mid}{3.79}
\valdef{motion@fb16@ours_rgb@epe}{7.13}
\valdef{motion@fb16@ours_rgb@mid}{6.81}
\valdef{motion@mono@event4dgs@epe}{3.98}
\valdef{motion@mono@event4dgs@mid}{4.16}
\valdef{motion@mono@event4dgs@end}{5.56}
\valdef{motion@mono@event4dgs@full}{3.98}
\valdef{motion@roll@event4dgs@epe}{2.62}
\valdef{motion@roll@event4dgs@mid}{1.50}
\valdef{motion@k21@event4dgs@epe}{4.24}
\valdef{motion@k21@event4dgs@mid}{1.56}
\valdef{motion@dt64b@event4dgs@epe}{5.87}
\valdef{motion@dt64b@event4dgs@mid}{2.43}
\valdef{motion@w61@event4dgs@epe}{3.38}
\valdef{motion@w61@event4dgs@mid}{2.31}
\valdef{motion@w16@event4dgs@epe}{1.67}
\valdef{motion@w16@event4dgs@mid}{1.40}
\valdef{motion@fb16@event4dgs@epe}{3.43}
\valdef{motion@fb16@event4dgs@mid}{2.19}
\valdef{motion@mono@ed3dgs@epe}{4.43}
\valdef{motion@mono@ed3dgs@mid}{5.40}
\valdef{motion@mono@ed3dgs@end}{8.71}
\valdef{motion@mono@ed3dgs@full}{4.87}
\valdef{motion@roll@ed3dgs@epe}{2.50}
\valdef{motion@roll@ed3dgs@mid}{1.46}
\valdef{motion@k21@ed3dgs@epe}{3.90}
\valdef{motion@k21@ed3dgs@mid}{1.44}
\valdef{motion@dt64b@ed3dgs@epe}{6.35}
\valdef{motion@dt64b@ed3dgs@mid}{2.76}
\valdef{motion@w61@ed3dgs@epe}{3.31}
\valdef{motion@w61@ed3dgs@mid}{2.41}
\valdef{motion@w16@ed3dgs@epe}{1.64}
\valdef{motion@w16@ed3dgs@mid}{1.45}
\valdef{motion@fb16@ed3dgs@epe}{3.26}
\valdef{motion@fb16@ed3dgs@mid}{2.21}
\valdef{motion@mono@edmcgs@epe}{4.54}
\valdef{motion@mono@edmcgs@mid}{6.52}
\valdef{motion@mono@edmcgs@end}{9.10}
\valdef{motion@mono@edmcgs@full}{3.81}
\valdef{motion@roll@edmcgs@epe}{2.89}
\valdef{motion@roll@edmcgs@mid}{1.83}
\valdef{motion@k21@edmcgs@epe}{4.72}
\valdef{motion@k21@edmcgs@mid}{1.93}
\valdef{motion@dt64b@edmcgs@epe}{5.73}
\valdef{motion@dt64b@edmcgs@mid}{2.00}
\valdef{motion@w61@edmcgs@epe}{3.76}
\valdef{motion@w61@edmcgs@mid}{2.27}
\valdef{motion@w16@edmcgs@epe}{1.72}
\valdef{motion@w16@edmcgs@mid}{1.59}
\valdef{motion@fb16@edmcgs@epe}{3.89}
\valdef{motion@fb16@edmcgs@mid}{2.50}
\valdef{motion@mono@ours@epe}{3.36}
\valdef{motion@mono@ours@mid}{2.04}
\valdef{motion@mono@ours@end}{2.47}
\valdef{motion@mono@ours@full}{3.99}
\valdef{motion@roll@ours@epe}{2.54}
\valdef{motion@roll@ours@mid}{1.25}
\valdef{motion@k21@ours@epe}{3.91}
\valdef{motion@k21@ours@mid}{0.95}
\valdef{motion@dt64b@ours@epe}{5.50}
\valdef{motion@dt64b@ours@mid}{1.11}
\valdef{motion@w61@ours@epe}{2.94}
\valdef{motion@w61@ours@mid}{1.77}
\valdef{motion@w16@ours@epe}{1.09}
\valdef{motion@w16@ours@mid}{0.96}
\valdef{motion@fb16@ours@epe}{2.13}
\valdef{motion@fb16@ours@mid}{0.52}
\valdef{motion@mono@zero@epe}{5.17}
\valdef{motion@mono@zero@mid}{12.14}
\valdef{motion@mono@zero@end}{22.30}
\valdef{motion@mono@zero@full}{2.29}
\valdef{motion@roll@zero@epe}{4.98}
\valdef{motion@roll@zero@mid}{5.49}
\valdef{motion@k21@zero@epe}{5.08}
\valdef{motion@k21@zero@mid}{2.78}
\valdef{motion@dt64b@zero@epe}{5.93}
\valdef{motion@dt64b@zero@mid}{3.53}
\valdef{motion@w61@zero@epe}{3.19}
\valdef{motion@w61@zero@mid}{2.40}
\valdef{motion@w16@zero@epe}{1.71}
\valdef{motion@w16@zero@mid}{1.46}
\valdef{motion@fb16@zero@epe}{4.49}
\valdef{motion@fb16@zero@mid}{2.79}
\valdef{motion@bird@ours@epe}{8.02}
\valdef{motion@bird@ours@mid}{4.81}
\valdef{motion@bird@event4dgs@epe}{7.46}
\valdef{motion@bird@event4dgs@mid}{7.11}
\valdef{motion@bird@zero@epe}{9.60}
\valdef{motion@bird@zero@mid}{21.31}
\valdef{motion@excavator@ours@epe}{2.33}
\valdef{motion@excavator@ours@mid}{0.55}
\valdef{motion@excavator@event4dgs@epe}{2.81}
\valdef{motion@excavator@event4dgs@mid}{1.19}
\valdef{motion@excavator@zero@epe}{3.64}
\valdef{motion@excavator@zero@mid}{5.65}
\valdef{motion@jeep@ours@epe}{1.05}
\valdef{motion@jeep@ours@mid}{0.61}
\valdef{motion@jeep@event4dgs@epe}{1.27}
\valdef{motion@jeep@event4dgs@mid}{0.83}
\valdef{motion@jeep@zero@epe}{3.48}
\valdef{motion@jeep@zero@mid}{10.72}
\valdef{motion@sunflower@ours@epe}{2.04}
\valdef{motion@sunflower@ours@mid}{2.19}
\valdef{motion@sunflower@event4dgs@epe}{4.35}
\valdef{motion@sunflower@event4dgs@mid}{7.51}
\valdef{motion@sunflower@zero@epe}{3.97}
\valdef{motion@sunflower@zero@mid}{10.88}
\valdef{motion@check@runs}{98}
\valdef{motion@check@ok}{98}
\valdef{motion@check@max_dpsnr}{0.003}
\valdef{motion@rig@def3dgs@epe}{4.16}
\valdef{motion@rig@def3dgs@mid}{2.49}
\valdef{motion@rig@def3dgs@end}{2.82}
\valdef{motion@rig@4dgs@epe}{6.16}
\valdef{motion@rig@4dgs@mid}{5.08}
\valdef{motion@rig@4dgs@end}{6.55}
\valdef{motion@rig@ours_rgb@epe}{6.06}
\valdef{motion@rig@ours_rgb@mid}{5.39}
\valdef{motion@rig@ours_rgb@end}{8.48}
\valdef{motion@rig@event4dgs@epe}{3.53}
\valdef{motion@rig@event4dgs@mid}{1.90}
\valdef{motion@rig@event4dgs@end}{2.44}
\valdef{motion@rig@ed3dgs@epe}{3.49}
\valdef{motion@rig@ed3dgs@mid}{1.96}
\valdef{motion@rig@ed3dgs@end}{2.52}
\valdef{motion@rig@edmcgs@epe}{3.78}
\valdef{motion@rig@edmcgs@mid}{2.02}
\valdef{motion@rig@edmcgs@end}{2.34}
\valdef{motion@rig@ours@epe}{3.02}
\valdef{motion@rig@ours@mid}{1.09}
\valdef{motion@rig@ours@end}{1.24}
\valdef{motion@rig@zero@epe}{4.23}
\valdef{motion@rig@zero@mid}{3.07}
\valdef{motion@rig@zero@end}{4.93}
\valdef{motion@rig@ours@nbest_epe}{four}
\valdef{motion@rig@next_epe@name}{E-D3DGS}
\valdef{motion@rig@next_epe@val}{3.49}
\valdef{motion@rig@ours@nbest_mid}{all six}
\valdef{motion@rig@next_mid@name}{Event-4DGS}
\valdef{motion@rig@next_mid@val}{1.90}
\valdef{motion@rig@ours@nbest_end}{all six}
\valdef{motion@rig@next_end@name}{EdMCGS}
\valdef{motion@rig@next_end@val}{2.34}
\valdef{motion@rig@ratio_rgb_mid}{4.9}
\valdef{motion@mono@farn@ours}{2.18}
\valdef{motion@mono@farn@event4dgs}{2.82}
\valdef{motion@mono@ratio_rgb_epe}{2.2}
\valdef{motion@mono@ratio_rgb_mid}{2.6}
\valdef{motion@roll@ratio_rgb_mid}{6.9}
\valdef{motion@k21@ratio_rgb_mid}{3.8}
\valdef{motion@dt64b@ratio_rgb_mid}{5.4}
\valdef{motion@w61@ratio_rgb_mid}{2.0}
\valdef{motion@w16@ratio_rgb_mid}{3.9}
\valdef{motion@fb16@ratio_rgb_mid}{13.2}
\valdef{motion@herm@sunflower@rms}{0.097}
\valdef{motion@herm@sunflower@dt50}{0.97}
\valdef{motion@herm@sunflower@count}{1.6}
\valdef{motion@herm@sunflower@windows}{64}
\valdef{motion@herm@bird@rms}{0.134}
\valdef{motion@herm@bird@dt50}{1.62}
\valdef{motion@herm@bird@count}{4.4}
\valdef{motion@herm@bird@windows}{64}

}{}

This section provides additional details of the event-time
supervision, comparator model, and optimisation procedures
introduced in the main paper. We first describe how
individual event timestamps are evaluated efficiently using
Gaussian rasterisation, then detail the event constraints,
brightness anchoring, and scene optimisation.

\subsection{Efficient event-time supervision}
\label{sec:supp_event_efficiency}

\paragraph{Continuous brightness from sparse renders.}
Event cameras provide asynchronous brightness measurements
at timestamps that need not coincide with RGB observations.
Using these measurements individually in Gaussian splatting
presents a computational challenge: standard Gaussian
rasterisation evaluates a complete image at a selected time,
whereas the event stream may contain thousands of distinct
timestamps within a short interval.

\method avoids rendering independently at every event time
by constructing a continuous event-domain brightness signal
from a fixed number of rasterised images.

For each training window of duration $W$, we render the
scene at $K+1$ temporal knots. Each image is transformed
into log brightness using the jointly learned sensor response
(\cref{eq:signal}). The resulting knot values are connected
using the cubic Hermite interpolant of \cref{eq:hermite},
with temporal slopes estimated by Catmull--Rom differences.

The interpolated signal can then be evaluated at an arbitrary
event timestamp without another Gaussian rasterisation.
For an event at $(\mathbf{u}_k,t_k)$, the objective evaluates
the predicted brightness both at $t_k$ and, when available
within the window, at the preceding retained event timestamp
$t'_k$ at the same pixel.

These evaluations provide the brightness differences used
by the crossing-chain and survival constraints. Events
without an eligible predecessor inside the window are
handled by the first-event constraint.

\paragraph{Computational scaling.}
The number of Gaussian renders required for each training
window is $K+1$, independent of the number of events in
that window. Event-wise interpolation and loss evaluation
remain proportional to the number of sampled events.

In the reported configuration, $W=50$\,ms and $K=2$,
requiring three renders per training window. Across the
four single-pair benchmark scenes, these renders serve
a median of 16\,800 distinct event timestamps per window
(scene medians 15\,900--19\,500), corresponding to
approximately 5\,600 timestamps per render.

This allows supervision to retain the original event
timestamps without quantising observations into temporal
count bins.

\paragraph{Interpolation accuracy.}
The interpolant approximates the brightness trajectory
produced by the underlying continuous-time Gaussian scene.
We evaluate this approximation against densely rendered
brightness in \cref{tab:motion_hermite}.

At the trained $K=2$, the median difference in predicted
contrast-threshold crossing times is
\val{motion@herm@sunflower@dt50}--%
\val{motion@herm@bird@dt50}\,ms
across the evaluated Sunflower and Bird scenes.

These measurements quantify the interpolation accuracy
relative to the reconstructed scene's densely sampled
brightness trajectory, independently of its agreement
with recorded events. The latter is evaluated through
withheld-event prediction.

\subsection{Comparator-based event constraints}
\label{sec:supp_event_objective}

\paragraph{Unknown comparator reference.}
An event camera generates contrast-threshold crossings
relative to an internal reference that is updated after
each event. At the beginning of a sampled training window,
this reference is generally unknown.

Consequently, the first observed event and intervals
without events cannot be supervised by assuming that
the initial rendered brightness equals the comparator
reference.

We therefore use bounded constraints that account for
the range of possible initial reference values.

Let
\[
q_0=L_0-L_{\mathrm{ref}}
\]
denote the initial brightness relative to the unknown
comparator reference. For an ideal comparator initially
within its thresholds,
\[
-C^- < q_0 < C^+.
\]

If no event occurs before a later time $t$, the corresponding
brightness must also satisfy
\[
-C^- < L_t-L_{\mathrm{ref}} < C^+.
\]

Combining these inequalities gives the necessary
endpoint bound
\[
|L_t-L_0| < C^+ + C^-.
\]

The implemented quiet-pixel objective uses the bound
$2\min(C^+,C^-)$, which agrees with the expression
above for symmetric thresholds and provides a
more restrictive constraint when the thresholds differ.

For the first positive event, the ideal comparator gives
\[
L_t-L_0=C^+-q_0,
\]
whereas the first negative event gives
\[
-(L_t-L_0)=C^-+q_0.
\]

Under the same initial-reference assumption, and without
an earlier missed crossing, the polarity-aligned
brightness change lies between zero and $C^++C^-$.

The implemented first-event objective uses a
polarity-dependent upper bound of $2C^+$ or $2C^-$,
respectively. These bounds coincide with the ideal
symmetric-threshold case and constitute a practical
approximation for asymmetric thresholds.

Together, the first-event and quiet-pixel constraints
provide supervision without assigning an unobserved
comparator reference at the window boundary.

\paragraph{Missed-crossing hypotheses.}
For consecutive retained events at the same pixel, the
crossing-chain objective compares the predicted brightness
difference against a set of possible integer multiples
of the event's signed contrast threshold.

This accommodates brightness changes for which the retained
event stream does not contain every threshold crossing.

The objective selects the minimum-cost crossing hypothesis
for each eligible event pair, including the penalty for
additional hypothesised crossings.

During backpropagation, gradients pass through the cost
of the selected hypothesis. Its discrete index is held
fixed for that backward pass.

The resulting objective is piecewise differentiable:
the selected hypothesis may change when the relative
costs of competing hypotheses change.

\paragraph{Temporal supervision between events.}
Matching brightness differences at event timestamps
alone does not constrain the entire trajectory between
those observations.

The survival term therefore evaluates the interpolated
brightness at interior timestamps between consecutive
events assigned the single-crossing hypothesis.

It penalises additional threshold violations before
the subsequent observed event, complementing the
crossing-chain objective with constraints on the
intervening brightness trajectory.

The quiet-pixel term provides an additional weak
constraint at pixels without retained events.

These terms use event occurrence and event absence
as complementary sources of temporal information,
subject to the comparator assumptions above.

\subsection{Brightness anchoring and withheld observations}
\label{sec:supp_event_anchor}

\paragraph{Anchored event-count supervision.}
The per-event crossing, survival, and first-event
constraints primarily supervise changes within a
training window. They do not independently determine
the absolute brightness reference of that window.

The anchored count objective $\Lint$
(\cref{eq:count_residual}) provides complementary
longer-range supervision.

For a knot render, it compares the predicted brightness
change relative to a training RGB observation with the
signed event count accumulated between their timestamps.

The count constraint therefore connects the event-time
brightness trajectory to the observed RGB appearance,
while the per-event terms constrain its evolution
within the sampled window.

This combination is important because the same integrated
brightness change can be produced by different
intermediate trajectories.

The contribution of the count anchor is evaluated
directly in \cref{tab:anchorcmax}.

\paragraph{Training with withheld events.}
To evaluate reconstruction at times not directly
supervised by either modality, events within the
held-out windows are removed before constructing
the training event store.

Event predecessors and accumulated counts are computed
from the retained events only. For a frame-to-knot
interval, positive and negative event counts are taken
over the chronological interval, independently of
the ordering of its endpoints.

When an interval overlaps a withheld window, its
count contains only the retained events. The anchored
objective applies its robust penalty to this count
without explicitly estimating the omitted contribution.

Similarly, predecessor relationships may span withheld
intervals, and a pixel without retained events may
have generated events during an excluded interval.

The crossing hypotheses and weak quiet-pixel constraint
provide robustness to these conditions without using
the withheld observations as training targets.

\paragraph{Event-camera viewpoint anchoring.}
On the multiview rig, RGB and event cameras occupy
distinct optical centres. Consequently, an RGB frame
cannot be used directly as a pixel-aligned brightness
reference for its neighbouring event camera.

For an event-camera iteration, we instead render the
current scene at the sampled event viewpoint and detach
this image before using it as the count anchor.

The anchor is recomputed on each sampled iteration,
providing a model-relative brightness reference
without propagating gradients through the reference
render.

It is not an independent RGB measurement. The scene
remains constrained by observed RGB frames through
the photometric loss, including an RGB training-frame
sample on event-camera iterations.

This allows event-camera observations to supervise
the shared scene from their calibrated viewpoints
without assuming coincident RGB and event pixels.

\subsection{Scene initialisation and optimisation}
\label{sec:supp_scene_optimisation}

\paragraph{Static and dynamic decomposition.}
We initialise the dynamic representation by separating
Gaussians associated with changing scene regions from
those explaining static content.

For the single-pair benchmark, the decomposition follows
the feature-based procedure of E-D3DGS. VGG19 features
from the static warm-up render are compared with those
of each RGB training frame using cosine similarity.

Pixels below an Otsu-selected similarity threshold are
unprojected using rendered depth. Gaussians within the
mean Gaussian spacing of these points are assigned
to the dynamic set.

Static Gaussians within ten times that spacing are
removed, allowing the dynamic representation to
explain the corresponding image regions.

For the fixed-camera multiview rig, changing regions
are identified from temporal variation in the RGB
training observations.

A pixel is marked dynamic when its maximum
channel-wise colour difference from the temporal
median of its camera's training frames exceeds 0.08.
The resulting support is dilated by 2\,px before
assigning Gaussians to the dynamic set.

This temporal criterion is used because the original
view-dependent decomposition does not identify
dynamic Gaussians reliably for fixed cameras.

\paragraph{Event-gradient propagation.}
Event-based supervision is optimised jointly with
the continuous-time Gaussian scene.

The event objective propagates gradients through
the interpolated brightness signal to the rendered
scene parameters, including geometry, shared motion,
event-time Gaussian parameters, and
view-dependent appearance.

The jointly learned sensor response and contrast
thresholds are optimised through the same
event-domain constraints.

This permits brightness changes to be explained
through the interacting effects of motion,
visibility, appearance, and sensor response,
rather than restricting event supervision to
a single deformation pathway.

\paragraph{Contrast maximisation.}
We complement the brightness-based event objective
with event contrast maximisation.

A reference time $t_c$ is sampled uniformly
from the RGB training gap adjacent to the
sampled frame.

For each pixel, the dominant Gaussian contributor
is selected as the Gaussian at which accumulated
transmittance first falls below 0.5.
Pixels without such a contributor are excluded.

Its screen-space velocity combines the Gaussian
motion, estimated by a central temporal difference,
with camera motion.

Events are warped towards $t_c$, bilinearly
splatted separately for each polarity, and
smoothed using a Gaussian kernel with
$\sigma=1$\,px.

The contrast-maximisation objective
$\mathcal L_{\mathrm{CMax}}$ is the negative
ratio of warped to unwarped event-image variance,
averaged over the two polarities.

This supplies an auxiliary motion-alignment
constraint alongside the brightness-based
per-event objective.

\paragraph{Learned sensor response.}
The sensor response $w_\theta$ is represented
by 16 piecewise-linear segments on $[0,1]$.

Their positive increments are parameterised
using a softmax over $\theta$, ensuring
monotonicity and the endpoint conditions
\[
w_\theta(0)=0,
\qquad
w_\theta(1)=1.
\]

The sensor regulariser $\mathcal L_{\mathrm{prior}}$
contains Gaussian negative log-priors on the
threshold corrections $a^\pm$, the centred
response parameters $\theta$, and their
second differences, with overall weight $10^{-3}$
(\cref{tab:hparams}).

Sensor parameters use a separate Adam optimiser,
activated at iteration 10k.

\paragraph{Training schedule.}
Optimisation begins with RGB-based scene
initialisation before activating event supervision.

The crossing-chain, first-event, and survival
terms share the event-supervision activation
and ramp schedule.

The anchored count and quiet-pixel terms are
not multiplied by this per-event ramp.
Consequently, the quiet-pixel term provides
weak knot-level regularisation once event
supervision is activated, including during
the initial ramp of the per-event terms.

This staged optimisation allows the scene to
establish an initial brightness prediction
before jointly refining dynamic reconstruction
and sensor response.

The complete optimisation settings are
reported in \cref{tab:hparams}.

\paragraph{Multiview optimisation.}
On the multiview rig, training samples
camera--frame pairs across all RGB and
event cameras, with event-camera sampling
activated from iteration 5k.

Each event camera maintains its own initial
positive and negative contrast thresholds,
learned threshold corrections, and response
parameters. Only the sampled camera's
sensor parameters are updated on that iteration.

On event-camera iterations, event rendering
and contrast maximisation detach the static
Gaussians. An additional sampled RGB
training frame supplies photometric gradients
to the static scene.

Camera registration and temporal alignment
remain fixed at their offline calibrated values
during reconstruction.


\subsection{Scene and event mechanisms}
\label{sec:supp_mechanisms}
\method combines the timestamp-level objective with event-integrated intermediate supervision (P), training-derived background support (B), end-of-sequence event supervision (T), and event-guided trajectory refinement (S). These mechanisms constrain intermediate appearance, scene decomposition, temporal coverage, and motion. The experimental descriptions identify the checkpoint settings.

\subsection{Event-integrated supervision and background modelling}
\label{sec:supp_additional_supervision}

\paragraph{Event-integrated intermediate targets (P).}
Event-integrated supervision constructs intermediate brightness
targets within each RGB training gap using the
recorded training events.

For an intermediate timestamp, the two neighbouring
RGB training frames are integrated through the event
stream in the forward and backward temporal directions.

The integration uses the contrast thresholds and
brightness response learned jointly by \method.

Where the two integrations agree, their
time-weighted combination supplies an additional
intermediate supervision target for the rendered scene.

The corresponding reconstruction loss has weight 0.8
in the evaluated configuration.

Unlike supervision based on a pretrained image
interpolation network, these targets are constructed
from the observed training frames and event stream.
Their values depend on the current sensor model
and are updated as its parameters are optimised.

\paragraph{Training-derived background support (B).}
Background-support regularisation introduces additional constraints
for separating static background structure from
dynamic scene regions.

At the static--dynamic decomposition, a change
support is estimated using only training observations.

The support includes pixels where the static
warm-up reconstruction fails to explain the
recorded training events or differs from the
corresponding RGB training frame.

After dilation by 10\,px, this support determines
which regions require dynamic scene modelling.

Buffer Gaussians lying predominantly outside
the support remain static.

Following decomposition, two additional constraints
encourage a consistent background representation:
an L1 loss on a static-only render outside the
change support, with weight 1, and a penalty on
dynamic coverage in those regions, with weight 0.05.

These constraints encourage the static representation
to explain regions without observed dynamic changes.

\subsection{Temporal coverage and event-guided motion refinement}
\label{sec:supp_temporal_refinement}

\paragraph{Event supervision beyond the final RGB frame (T).}
In the standard training sampler, event-supervision
windows lie between RGB training frames.

However, evaluation sequences may continue beyond
the final training frame $t_N$ to a later endpoint
$t_{\mathrm{end}}$.

End-of-sequence supervision extends event supervision into
this final temporal interval.

When the final training frame is sampled, an event
window and contrast-maximisation reference time
are drawn from $(t_N,t_{\mathrm{end}}]$ with probability
$\rho_{\mathrm T}$, rather than from the preceding
training gap.

These windows are anchored at $t_N$ and use the
same event-supervision formulation as interior
training windows.

Tail-window sampling uses a separate random stream,
preserving the other sampled windows relative
to a configuration without T.

\paragraph{Event-time camera continuation.}
For moving-camera sequences, T also extends
the event-time camera trajectory beyond the
final RGB training pose.

The initial continuation uses constant-acceleration
extrapolation, fitted from the last three training
camera poses.

The extrapolated camera is additionally corrected
by a time-dependent rigid transformation
parameterised in the Lie algebra of SE(3).

Let
\[
s=
\frac{t-t_N}{t_{\mathrm{end}}-t_N}.
\]

The correction is
\begin{equation}
\bm\xi(t)=
\sum_{m=1}^{M}
\mathbf a_m
\sin\left(
(m-\tfrac12)\pi s
\right),
\label{eq:tail_pose_correction}
\end{equation}
where $\mathbf a_m\in\mathbb R^6$
contains rotational and translational components.

The correction is zero at $t_N$ and is applied
to the world-to-camera transformation through
left multiplication by $\exp(\bm\xi(t))$.

From iteration 15k, one Adam update is applied
to the correction parameters every 50 iterations.

The fit uses retained training events from
tail intervals without withheld observations.

For static pixels, the predicted log-brightness
change is compared against the corresponding
signed event count, using the current mean
contrast threshold and the event-count scaling
specified in the implementation.

A quadratic regulariser
$10^{-4}\|\mathbf a\|^2$ constrains the correction.

Scene, motion, and sensor parameters are detached
during this camera-correction optimisation.
Other renders use the resulting correction
without propagating gradients through its fit.

The extension is activated only when the final
interval exceeds half the median RGB training-frame
spacing, $\frac12\bar\Delta$.

Otherwise, the training sampler retains its
standard temporal support and camera treatment.

For the fixed-camera multiview rig, T extends
the event-supervision windows without applying
camera extrapolation.

\paragraph{Event-supervised path adjustment (S).}
The event-supervised path field introduces an additional
event-supervised adjustment to the shared
Gaussian motion trajectories.

Its purpose is to permit local changes in
the temporal progression of an existing
trajectory without introducing an unrestricted
three-dimensional displacement.

A shared scalar field
$m(\mathbf x,t)$ is represented using a
four-dimensional multiresolution hash-grid
encoding and a small MLP.

The hash-grid representation follows the
multiresolution encoding introduced by
Instant-NGP. Its final MLP layer is
initialised to zero, so the insertion of
the field initially leaves the reconstructed
scene unchanged.

For dynamic Gaussian $g$, the additional
displacement is
\begin{equation}
\delta\bm\mu_g(t)=
\phi(t)\,
H\tanh\left(
m(\bm\mu_g,\bar t)
\right)
\mathrm{sg}\left[
\dot{\bm\mu}_g(\bar t)
\right],
\qquad
H=h\bar\Delta,
\label{eq:event_path_shift}
\end{equation}
where $\mathrm{sg}$ denotes stop-gradient,
$\bar\Delta$ is the median RGB training-frame
spacing, and $\dot{\bm\mu}_g$ is the temporal
derivative of the Gaussian's shared-basis
trajectory, including its residual velocity
for event-time Gaussians.

The field is evaluated at time $\bar t$,
obtained by clamping $t$ to the training
interval $[t_1,t_N]$.

The factor
\[
\phi(t)=
\max\left(
0,1-\frac{d(t)}{W_{\mathrm S}}
\right)
\]
attenuates the adjustment outside the
training interval, where $d(t)$ denotes
the distance from that interval.

Within the training interval, $\phi(t)=1$.

To first order, the adjusted position
corresponds to evaluating the existing
motion trajectory at a shifted time:
\[
\bm\mu_g(t)+\delta\bm\mu_g(t)
\approx
\bm\mu_g\left(
t+H\tanh(m)
\right).
\]

The adjustment therefore permits a Gaussian
to advance or lag along its existing
motion direction, while restricting
additional lateral deformation.

The field parameters are optimised using
gradients from the event objective and
contrast-maximisation renders.

RGB reconstruction gradients do not
directly update the field.

Outside the RGB training interval, the
field receives no event-driven gradient;
the final adjustment is held and
attenuated over $W_{\mathrm S}$ rather
than extrapolated indefinitely.

The encoding uses eight hash-grid levels
with two features per level and
$2^{15}$ entries per level.

The spatial resolution increases from
16 to 256 cells across the normalised
dynamic-scene bounds, with temporal
resolution ranging from approximately
one cell per second to one per 50\,ms.

The accompanying MLP contains two
hidden ReLU layers of width 64.

The encoding and MLP are optimised
using Adam, with initial learning rates
$10^{-2}$ and $10^{-3}$, respectively,
and exponential decay to 1\% of their
initial values over the configured
training schedule.

\subsection{Per-event likelihood: pseudo-code}
Please see alg. \ref{alg:likelihood}.
\begin{algorithm}[h]
\caption{Event loss (one iteration).}
\label{alg:likelihood}
\small
\begin{enumerate}[leftmargin=1.6em,itemsep=0.5pt,topsep=2pt,label=\arabic*:]
  \item[] \textbf{In:} training frame $(\tau_i,\mathbf I_i)$; registered, time-sorted training events $\{(\uu_k,t_k,p_k,t'_k)\}$;
        $C^{\pm}$, $C^{\pm}_0$, $W$, $K$, $n_{\max}$.
  \item Place $[\xi_0,\xi_K]$, $|\xi_K{-}\xi_0|{=}W$, in the gap before or after $\tau_i$; $\xi_j\gets \xi_0+jW/K$.
  \item \textbf{for} $j=0..K$: camera at $\xi_j$ interpolated from the training poses; render $L_j$ (all routes attached).
  \item $\dot L_j\gets$ Catmull--Rom differences of $\{L_j\}$.
  \item $\mathcal E\gets\{k: \xi_0<t_k\le \xi_K\}$ (two binary searches).
  \item For $k\in\mathcal E$, $t'_k>\xi_0$: $\hat L$ at $t_k,t'_k$ (\cref{eq:hermite}); chain by the minimum over $n\le n_{\max}$
        (\cref{eq:cross}); survival where $\hat n_k{=}1$ (\cref{eq:surv}).
  \item For $k\in\mathcal E$, $t'_k\le \xi_0$: $\Lfirst$; silent pixels: $\Lquiet$; every knot: $\Lint$.
  \item \textbf{return} $\Lev$.
\end{enumerate}
\end{algorithm}

\section{Implementation parameters and sensor calibration}
\label{sec:supp_sensor}
This section specifies the implementation and optimisation
settings of the core Legato-GS formulation and describes
the calibration used to initialise the event sensor model.

We distinguish the offline estimation of event-camera
parameters from their subsequent joint optimisation
with the reconstructed scene. The former provides a
consistent initial relationship between recorded events
and image brightness; the latter adapts the effective
sensor response during reconstruction.

\subsection{Implementation and optimisation settings}

\Cref{tab:hparams} summarises the scene representation,
event supervision, sensor model, and training settings
used in the baseline implementation. Settings for complementary
scene and event mechanisms are documented in \cref{sec:supp_mechanisms}.
The corresponding experimental descriptions document implementation settings
and configuration differences.

\begin{table*}[t]
  \centering
  \caption{\textbf{Core Legato-GS implementation settings.}
  Parameters of the continuous-time scene, event
  supervision, learned sensor, and optimisation
  procedure. Scene-dependent settings are indicated
  explicitly. Additional mechanisms and any verified
  run-specific deviations are documented in the text.}
  \label{tab:hparams}
  \footnotesize
  \setlength{\tabcolsep}{6pt}
  \renewcommand{\arraystretch}{1.12}

  \begin{tabular}{@{}p{3.8cm}p{5.2cm}p{7.0cm}@{}}
    \toprule
    Component & Parameter & Value \\
    \midrule

    \multicolumn{3}{@{}l}{
      \textit{Continuous-time scene (\cref{sec:scene})}
    } \\
    \addlinespace[2pt]

    Appearance
      & Spherical harmonics
      & Degree 3; increased every 1k iterations \\

    Shared motion
      & Number of SE(3) bases $B$
      & 64 \\

    Shared motion
      & Spline control-point spacing $\Delta$
      & 50\,ms (Jeep: 100\,ms) \\

    Shared motion
      & Second-difference weight $\lambda_{\mathrm s}$
      & 0.1 \\

    Basis initialisation
      & Motion-basis logits
      & $-\|\bm\mu_g-\mathbf p_b\|^2/(2\sigma^2)$;
        $\sigma^2$ is the median squared distance
        to the nearest pivot \\

    Event-time Gaussians
      & Replacement fraction $\rho_{\mathrm{ETG}}$,
        copies $m$
      & 0.3, 8 \\

    Temporal support
      & Initial centre $t_g^c$ and width $\sigma_g$
      & $(k+\frac12)T/m$, $T/m$;
        $T$ denotes sequence duration \\

    \midrule

    \multicolumn{3}{@{}l}{
      \textit{Event supervision (\cref{sec:likelihood})}
    } \\
    \addlinespace[2pt]

    Brightness interpolation
      & Window duration $W$
      & 50\,ms \\

    Brightness interpolation
      & Intervals $K$ and slope estimation
      & 2; Catmull--Rom differences \\

    Crossing-chain objective
      & Robust scale $\eta$
      & $0.3\min(C_0^+,C_0^-)$ \\

    Crossing hypotheses
      & Maximum count $n_{\max}$
      & 4 \\

    Crossing hypotheses
      & Additional-crossing penalty $\gamma$
      & 1 \\

    Survival objective
      & Interior sampling fractions $\mathcal F$
      & $\{\frac14,\frac12,\frac34\}$ \\

    Quiet-pixel objective
      & Weight $\lambda_{\mathrm q}$
      & 0.1 \\

    Count anchoring
      & Reference contrast scale $\bar C_0$
      & $(C_0^+ + C_0^-)/2$ \\

    \midrule

    \multicolumn{3}{@{}l}{
      \textit{Appearance and auxiliary supervision}
    } \\
    \addlinespace[2pt]

    RGB reconstruction
      & D-SSIM weight $\lambda$
      & 0.2 \\

    Event objective
      & Weight $\lambda_{\mathrm{ev}}$
      & 5 \\

    Contrast maximisation
      & Weight $\lambda_{\mathrm{cm}}$
      & 0.05 \\

    Contrast maximisation
      & Temporal support $T_{\mathrm{cm}}$
      & $\pm20$\,ms \\

    Contrast maximisation
      & Evaluation frequency and smoothing
      & Every fourth iteration;
        Gaussian $\sigma=1$\,px \\

    \midrule

    \multicolumn{3}{@{}l}{
      \textit{Learned event sensor (\cref{sec:sensor})}
    } \\
    \addlinespace[2pt]

    Brightness response
      & Piecewise-linear segments
      & 16; monotone softmax increments \\

    Sensor regularisation
      & Prior scales
      & $\sigma_a=0.2$, $\sigma_\theta=0.5$;
        curvature weight 0.1 \\

    Sensor regularisation
      & Overall prior weight
      & $10^{-3}$ \\

    Sensor optimisation
      & Optimiser and learning rate
      & Adam, $10^{-3}$;
        activated from iteration 10k \\

    \midrule

    \multicolumn{3}{@{}l}{
      \textit{Training schedule (\cref{sec:impl})}
    } \\
    \addlinespace[2pt]

    Optimisation
      & Total iterations
      & 30k \\

    Initialisation
      & Static RGB warm-up
      & 3k iterations \\

    Densification
      & Interval and gradient threshold
      & Every 100 iterations from 500--15k;
        threshold $7\times10^{-4}$ \\

    Opacity
      & Reset interval
      & Every 3002 iterations \\

    Event supervision
      & Activation
      & From iteration 5k \\

    Multiview event supervision
      & Per-event activation and ramp
      & From iteration 15k; 1k ramp \\

    \bottomrule
  \end{tabular}
\end{table*}

\subsection{Event sensor parameterisation}
\label{sec:supp_sensor_model}

\paragraph{Joint scene and sensor estimation.}
Event cameras respond to changes in log brightness
relative to contrast thresholds, whereas the Gaussian
scene predicts rendered RGB appearance.

Relating these observations requires accounting for
the effective brightness response and contrast
sensitivity of each event camera.

We therefore jointly optimise the reconstructed scene
and a camera-specific sensor model, comprising positive
and negative contrast thresholds and a monotone
brightness response.

This formulation allows event supervision to constrain
the scene in the sensor's brightness domain rather
than assuming a fixed correspondence between rendered
RGB intensity and recorded contrast events.

\paragraph{Response constraints and parameter ambiguity.}
The event observations constrain brightness changes
relative to the contrast thresholds. Consequently,
the steepness of the response function, the threshold
magnitudes, and the contrast of the reconstructed
scene can partially compensate for one another.

To constrain these interactions, the response
parameterisation satisfies
\[
w_\theta(0)=0,
\qquad
w_\theta(1)=1,
\]
with monotonicity enforced through positive
piecewise-linear increments.

The thresholds are parameterised as
\[
\log C^\pm = \log C^\pm_0 + a^\pm,
\]
where $C^\pm_0$ are obtained from offline
calibration and $a^\pm$ are learned corrections.

Weak Gaussian priors on $a^\pm$ and the response
parameters $\theta$, together with a smoothness
prior on the response, regularise the optimisation.

These constraints reduce ambiguity between scene
appearance and sensor response while retaining
the flexibility needed to fit recorded events.

The learned parameters represent an effective
sensor model for reconstruction, rather than
a unique physical calibration of the camera.

\paragraph{Interaction with reconstruction.}
The sensor model is optimised jointly with
the Gaussian scene under the event objective.

RGB supervision constrains rendered appearance
at the observed frame timestamps, while the
anchored count objective $\Lint$ connects
event-domain brightness changes to the
corresponding observations.

The per-event constraints further supervise
brightness evolution between these observations.

Together, these objectives constrain the
scene and sensor response using complementary
RGB and asynchronous event measurements.

\subsection{Offline sensor calibration}
\label{sec:supp_sensor_calibration}

\paragraph{Contrast-threshold and registration fit.}
Before joint reconstruction, we estimate initial
contrast thresholds and RGB--event registration
from the recorded training observations.

For a pair of RGB frames at timestamps
$t_i$ and $t_{i+1}$, the accumulated positive
and negative events provide an estimate of
the corresponding log-brightness change.

For well-exposed pixels, we fit
\[
L_{i+1}(\uu+\mathbf d)
-
L_i(\uu+\mathbf d)
\approx
C^+ N^+_{\uu}
-
C^- N^-_{\uu},
\]
where $\mathbf d$ denotes the spatial registration
offset and the event counts are accumulated over
$(t_i+\delta,t_{i+1}+\delta]$.

We jointly estimate spatial alignment, temporal
offset, and positive and negative contrast
thresholds using Huber iteratively reweighted
least squares (IRLS).

The registration search uses
\[
\mathbf d\in[-3,3]^2,
\qquad
\delta\in[-25,25]\,\mathrm{ms},
\]
and selects the joint fit maximising $R^2$.

The resulting alignment and threshold estimates
initialise the event supervision used during
reconstruction. The resulting benchmark alignment corrections are
reported in \cref{sec:exp_data}.

\paragraph{Brightness response used for calibration.}
The offline fit uses the lin-log brightness
transformation employed by E-D3DGS.

For the well-exposed pixels included in the
fit, with intensity greater than 20, its
difference from the transform $\psi$ used
during Legato-GS optimisation is bounded
by $\ln(1+1/20)$.

The calibrated thresholds therefore provide
an initial event-domain brightness scale,
while the jointly learned response accommodates
differences between the initial calibration
and the rendered scene.

\paragraph{Observed event-response characteristics.}
The calibration measurements also motivate
the robust event supervision used by Legato-GS.

On Bird, the fitted event-count response
exhibits saturation: at ten accumulated
events, the effective brightness change
per event is approximately $0.70C$.

After registration, the median residual
on informative pixels is approximately
$0.49C$, close to the quantisation scale
of an ideal contrast-threshold comparator.

These observations motivate robust residuals
and the use of alternative crossing
hypotheses when the retained event stream
does not fully explain a brightness change.

Registration also improves the consistency
of the fitted contrast scale across temporal
intervals. On Bird, the estimated thresholds
at frame gaps of 1, 4, and 8 change from
$(0.116,0.145,0.149)$ before registration
to $(0.149,0.159,0.158)$ after registration.

The offline fit establishes the initial
alignment and contrast scale; the learned
sensor model subsequently adapts the
effective response during reconstruction.

\subsection{Effect of sensor optimisation}
\label{sec:supp_sensor_effect}

We evaluate the contribution of joint
sensor optimisation by comparing the learned
sensor with a fixed calibrated sensor under
matched reconstruction settings.

On the real multiview rig, learning the
sensor improves full-frame PSNR and
moving-object LPIPS across all six
sequences relative to the fixed-sensor
control (\cref{tab:rig_all}).

The full-frame PSNR improvement ranges
from 0.02 to 0.38\,dB, while the reduction
in moving-object LPIPS ranges from
0.002 to 0.017.

On the single-pair benchmark, sensor
learning improves full-frame PSNR across
all six evaluated route-ablation settings,
with improvements of 0.35--0.88\,dB
relative to the fixed-sensor controls
(\cref{fig:routes,tab:routes_full}).

These results support adapting the
event-domain brightness response during
reconstruction rather than relying
exclusively on the initial sensor calibration.


\section{Additional reconstruction and ablation analyses}
\label{sec:supp_exp_extended}

We provide additional reconstruction results and controlled
comparisons examining reconstruction between sparse RGB observations,
the contribution of individual event-time constraints, and the
parameters updated by event supervision. We further evaluate
performance across RGB sampling rates and on held-out frames. Unless otherwise stated, all experiments follow
\cref{sec:supp_protocol}.

\begin{table*}[t]
  \centering
  \caption{\textbf{Single-pair reconstruction per scene at 2.5\,fps.} 
  Mean\,$\pm$\,standard deviation over runs where shown. Jeep uses re-registered poses. The four-scene averages are in \cref{tab:main}. Dashes in the ERF-GS row indicate runs that diverged to NaN.}
  \label{tab:main_scenes}
  \small
  \resizebox{0.95\linewidth}{!}{\resizebox{\linewidth}{!}{%
\begin{tabular}{l|ccc|ccc|ccc|ccc}
\toprule
 & \multicolumn{3}{c|}{Bird} & \multicolumn{3}{c|}{Excavator} & \multicolumn{3}{c|}{Jeep} & \multicolumn{3}{c}{Sunflower} \\
Method & PSNR$\uparrow$ & SSIM$\uparrow$ & LPIPS$\downarrow$ & PSNR$\uparrow$ & SSIM$\uparrow$ & LPIPS$\downarrow$ & PSNR$\uparrow$ & SSIM$\uparrow$ & LPIPS$\downarrow$ & PSNR$\uparrow$ & SSIM$\uparrow$ & LPIPS$\downarrow$ \\
\midrule
\multicolumn{13}{l}{\textit{Full frame}} \\
Def3DGS~\cite{yang2024deformable} (RGB only) & \mo{27.22}\lowseed{1} & \mo{0.879}\lowseed{1} & \mo{0.097}\lowseed{1} & \mo{25.08}\lowseed{1} & \mo{0.898}\lowseed{1} & \mo{0.116}\lowseed{1} & \mo{26.76}\lowseed{1} & \mo{0.865}\lowseed{1} & \mo{0.087}\lowseed{1} & \mo{26.45}\lowseed{1} & \mo{0.878}\lowseed{1} & \mo{0.088}\lowseed{1} \\
4D-GS~\cite{wu2024gaussians4d} (RGB only) & \mo{30.35}\lowseed{1} & \cellcolor{orange!30}\mo{0.897}\lowseed{1} & \cellcolor{orange!30}\mo{0.070}\lowseed{1} & \cellcolor{yellow!45}\mo{29.89}\lowseed{1} & \cellcolor{orange!30}\mo{0.920}\lowseed{1} & \cellcolor{orange!30}\mo{0.071}\lowseed{1} & \cellcolor{orange!30}\mo{31.06}\lowseed{1} & \cellcolor{orange!30}\mo{0.890}\lowseed{1} & \cellcolor{orange!30}\mo{0.047}\lowseed{1} & \mo{27.42}\lowseed{1} & \cellcolor{orange!30}\mo{0.883}\lowseed{1} & \cellcolor{orange!30}\mo{0.061}\lowseed{1} \\
Our model, RGB only & \ms{28.52}{0.24} & \ms{0.886}{0.001} & \ms{0.084}{0.002} & \ms{28.21}{0.50} & \cellcolor{yellow!45}\ms{0.913}{0.003} & \cellcolor{yellow!45}\ms{0.075}{0.008} & \ms{28.68}{0.29} & \ms{0.875}{0.002} & \cellcolor{yellow!45}\ms{0.062}{0.003} & \ms{27.41}{0.05} & \cellcolor{yellow!45}\ms{0.882}{0.000} & \cellcolor{yellow!45}\ms{0.062}{0.002} \\
Event-4DGS~\cite{xu2025eventboosted} & \cellcolor{orange!30}\ms{31.56}{0.04} & \ms{0.890}{0.001} & \cellcolor{yellow!45}\ms{0.075}{0.001} & \ms{29.81}{0.13} & \ms{0.906}{0.000} & \ms{0.105}{0.001} & \ms{30.15}{0.10} & \ms{0.874}{0.001} & \cellcolor{yellow!45}\ms{0.062}{0.001} & \cellcolor{orange!30}\ms{28.05}{0.11} & \ms{0.876}{0.002} & \ms{0.078}{0.002} \\
E-D3DGS~\cite{xu2025eventboosted}& \cellcolor{yellow!45}\ms{31.20}{0.52} & \cellcolor{yellow!45}\ms{0.893}{0.001} & \ms{0.082}{0.005} & \cellcolor{orange!30}\ms{30.18}{0.77} & \ms{0.911}{0.004} & \ms{0.108}{0.011} & \cellcolor{yellow!45}\ms{30.68}{0.06} & \cellcolor{yellow!45}\ms{0.881}{0.001} & \ms{0.063}{0.001} & \ms{27.02}{0.04} & \ms{0.875}{0.001} & \ms{0.111}{0.002} \\
EdMCGS~\cite{wang2026edmcgs} & \ms{30.65}{0.24} & \cellcolor{orange!30}\ms{0.897}{0.004} & \ms{0.093}{0.008} & \ms{28.03}{0.25} & \ms{0.889}{0.002} & \ms{0.159}{0.005} & \ms{26.61}{0.28} & \ms{0.843}{0.005} & \ms{0.164}{0.011} & \cellcolor{yellow!45}\ms{27.47}{0.33} & \ms{0.875}{0.003} & \ms{0.093}{0.013} \\
ERF-GS~\cite{bai2026erfgs} & -- & -- & -- & \mo{29.03}\lowseed{1} & \mo{0.893}\lowseed{1} & \mo{0.122}\lowseed{1} & \mo{27.65}\lowseed{1} & \mo{0.854}\lowseed{1} & \mo{0.087}\lowseed{1} & -- & -- & -- \\
\textbf{Ours} & \cellcolor{red!25}\best{\ms{33.11}{0.08}} & \cellcolor{red!25}\best{\ms{0.900}{0.000}} & \cellcolor{red!25}\best{\ms{0.055}{0.002}} & \cellcolor{red!25}\best{\ms{32.12}{0.38}} & \cellcolor{red!25}\best{\ms{0.924}{0.002}} & \cellcolor{red!25}\best{\ms{0.068}{0.006}} & \cellcolor{red!25}\best{\ms{31.75}{0.05}} & \cellcolor{red!25}\best{\ms{0.892}{0.000}} & \cellcolor{red!25}\best{\ms{0.045}{0.001}} & \cellcolor{red!25}\best{\ms{30.72}{0.03}} & \cellcolor{red!25}\best{\ms{0.897}{0.000}} & \cellcolor{red!25}\best{\ms{0.041}{0.001}} \\
\midrule
\multicolumn{13}{l}{\textit{Moving object}} \\
Def3DGS~\cite{yang2024deformable} (RGB only) & \mo{20.91}\lowseed{1} & \mo{0.669}\lowseed{1} & \mo{0.214}\lowseed{1} & \mo{19.87}\lowseed{1} & \mo{0.734}\lowseed{1} & \mo{0.167}\lowseed{1} & \mo{21.13}\lowseed{1} & \mo{0.663}\lowseed{1} & \mo{0.182}\lowseed{1} & \mo{18.62}\lowseed{1} & \mo{0.655}\lowseed{1} & \mo{0.181}\lowseed{1} \\
4D-GS~\cite{wu2024gaussians4d} (RGB only) & \mo{22.33}\lowseed{1} & \mo{0.709}\lowseed{1} & \cellcolor{orange!30}\mo{0.169}\lowseed{1} & \mo{24.12}\lowseed{1} & \cellcolor{yellow!45}\mo{0.783}\lowseed{1} & \cellcolor{orange!30}\mo{0.102}\lowseed{1} & \mo{24.37}\lowseed{1} & \mo{0.720}\lowseed{1} & \cellcolor{orange!30}\mo{0.117}\lowseed{1} & \mo{19.46}\lowseed{1} & \mo{0.665}\lowseed{1} & \cellcolor{orange!30}\mo{0.116}\lowseed{1} \\
Our model, RGB only & \ms{21.58}{0.15} & \ms{0.682}{0.003} & \ms{0.185}{0.004} & \ms{22.80}{0.25} & \ms{0.771}{0.004} & \cellcolor{yellow!45}\ms{0.107}{0.007} & \ms{23.12}{0.15} & \ms{0.700}{0.006} & \cellcolor{yellow!45}\ms{0.124}{0.005} & \ms{19.57}{0.05} & \ms{0.664}{0.001} & \cellcolor{yellow!45}\ms{0.123}{0.005} \\
Event-4DGS~\cite{xu2025eventboosted} & \cellcolor{orange!30}\ms{25.14}{0.00} & \cellcolor{orange!30}\ms{0.740}{0.000} & \cellcolor{yellow!45}\ms{0.181}{0.002} & \cellcolor{yellow!45}\ms{25.01}{0.19} & \ms{0.771}{0.001} & \ms{0.158}{0.002} & \cellcolor{yellow!45}\ms{25.27}{0.06} & \cellcolor{yellow!45}\ms{0.725}{0.003} & \ms{0.157}{0.003} & \cellcolor{orange!30}\ms{21.30}{0.05} & \cellcolor{orange!30}\ms{0.704}{0.001} & \ms{0.132}{0.003} \\
E-D3DGS~\cite{xu2025eventboosted} & \cellcolor{yellow!45}\ms{24.19}{0.33} & \ms{0.733}{0.006} & \ms{0.199}{0.013} & \cellcolor{orange!30}\ms{25.32}{0.83} & \cellcolor{orange!30}\ms{0.784}{0.011} & \ms{0.158}{0.015} & \cellcolor{orange!30}\ms{25.50}{0.08} & \cellcolor{orange!30}\ms{0.731}{0.004} & \ms{0.151}{0.003} & \ms{19.77}{0.11} & \ms{0.677}{0.003} & \ms{0.202}{0.003} \\
EdMCGS~\cite{wang2026edmcgs} & \ms{22.72}{0.00} & \cellcolor{yellow!45}\ms{0.736}{0.003} & \ms{0.245}{0.012} & \ms{22.65}{0.30} & \ms{0.725}{0.007} & \ms{0.249}{0.006} & \ms{21.04}{0.60} & \ms{0.592}{0.020} & \ms{0.387}{0.019} & \cellcolor{yellow!45}\ms{20.05}{0.21} & \cellcolor{yellow!45}\ms{0.683}{0.000} & \ms{0.164}{0.025} \\
ERF-GS~\cite{bai2026erfgs} & -- & -- & -- & \mo{24.78}\lowseed{1} & \mo{0.756}\lowseed{1} & \mo{0.171}\lowseed{1} & \mo{22.79}\lowseed{1} & \mo{0.672}\lowseed{1} & \mo{0.193}\lowseed{1} & -- & -- & -- \\
\textbf{Ours} & \cellcolor{red!25}\best{\ms{26.22}{0.08}} & \cellcolor{red!25}\best{\ms{0.746}{0.002}} & \cellcolor{red!25}\best{\ms{0.120}{0.002}} & \cellcolor{red!25}\best{\ms{26.89}{0.26}} & \cellcolor{red!25}\best{\ms{0.815}{0.005}} & \cellcolor{red!25}\best{\ms{0.098}{0.006}} & \cellcolor{red!25}\best{\ms{26.50}{0.11}} & \cellcolor{red!25}\best{\ms{0.770}{0.002}} & \cellcolor{red!25}\best{\ms{0.091}{0.002}} & \cellcolor{red!25}\best{\ms{24.87}{0.10}} & \cellcolor{red!25}\best{\ms{0.783}{0.004}} & \cellcolor{red!25}\best{\ms{0.063}{0.004}} \\
\bottomrule
\end{tabular}%
}
}
\end{table*}

\IfFileExists{figures/heldout_events.pdf}{
\begin{figure*}[t]
  \centering
  \includegraphics[width=0.85\linewidth]{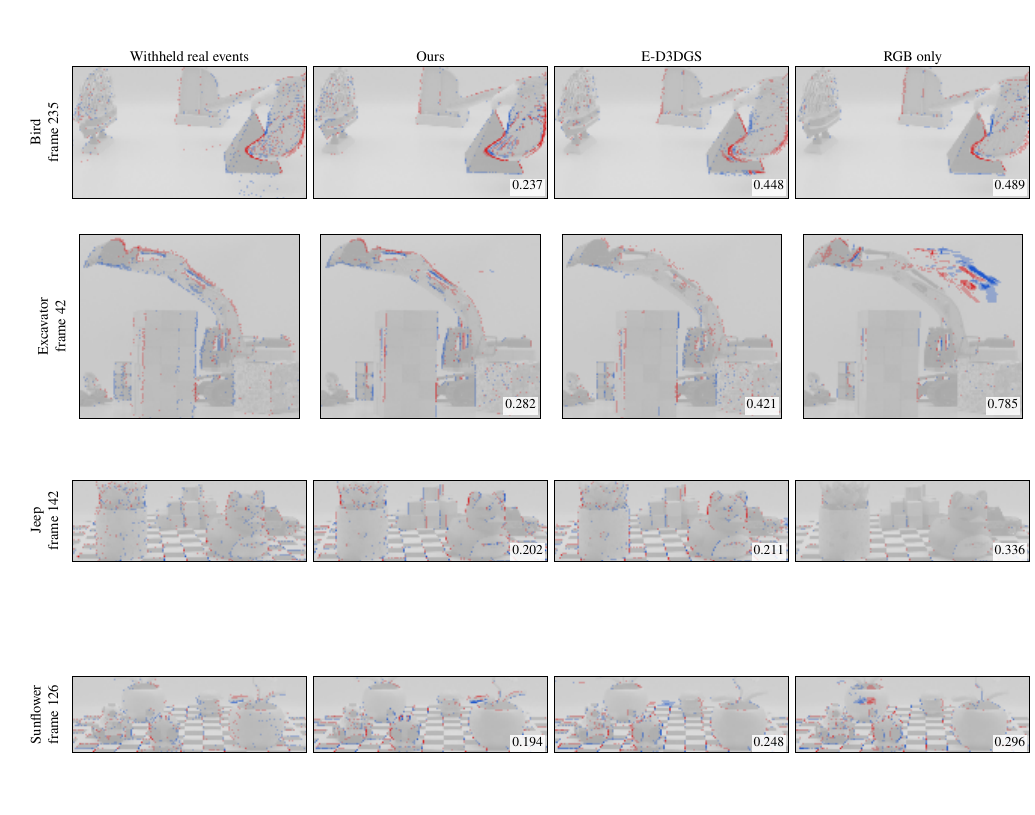}
  \caption{\textbf{Prediction of withheld events.}
  One $\pm10$\,ms window per scene, selected as the median
  window by Legato-GS Chamfer distance. Real and predicted events
  are accumulated per pixel (ON red, OFF blue) over the dimmed
  test RGB frame; all panels share a colour scale and the same crop.
  Predictions use the count-calibrated evaluation comparator of
  \cref{sec:supp_protocol}; numbers denote the window's Chamfer
  distance. The Excavator prediction shown is the run evaluated in
  \cref{tab:horizon}; the reconstruction corresponding to
  \cref{tab:main_scenes} is additionally evaluated in
  \cref{tab:heldout_full}.}
  \label{fig:heldout_events}
\end{figure*}
}

\begin{table*}[h]
  \centering
  \caption{\textbf{Further metrics of the withheld-event prediction} of \cref{tab:horizon}, with Event-4DGS. Chamfer: the
  distance of \cref{tab:horizon}, defined in \cref{sec:supp_protocol} (``Round trip''). AUC$_{\to}$: coverage of the
  real events by the predicted events, the fraction of real events with a predicted event of the same polarity within
  $\epsilon$ in $(x,y,vt)$, as area under the curve over $\epsilon\in\{1,2,3,5,8\}$\,px; AUC$_{\leftarrow}$: the same
  from the predicted to the real events. F1: support F1 of the pixels that hold at least one event, per polarity with
  a 1-px tolerance, averaged over ON and OFF. Sign: sign agreement of the window integral (\cref{sec:supp_protocol},
  ``Round trip''), over the withheld windows of 66--76 test frames per scene. $N_{\mathrm{sim}}/N$: predicted over
  real event count in the 20 windows;
  the threshold of each run is fitted for a ratio of 1 on training-event windows. Cells are means over runs; brackets
  are bootstrap 95\% intervals over the 20 windows (10\,000 resamples). $\Delta$Chamfer: difference to Ours on the
  same windows, with a paired bootstrap interval. Bold: best per scene among the first five rows ($N_{\mathrm{sim}}/N$
  not ranked). E-D3DGS on Bird, Excavator and Sunflower: F1 interval from the runs with stored per-window events.}
  \label{tab:heldout_full}
  \footnotesize
  \resizebox{\linewidth}{!}{
\begin{tabular}{@{}llccccccc@{}}
\toprule
Scene & Method & Chamfer$\downarrow$ & AUC$_{\to}\uparrow$ & AUC$_{\leftarrow}\uparrow$ & F1$\uparrow$ & Sign$\uparrow$ & $N_{\mathrm{sim}}/N$ & $\Delta$Chamfer vs Ours \\
\midrule
\multirow{5}{*}{Bird} & Ours & \textbf{0.251}\,{\scriptsize[0.214, 0.305]} & \textbf{0.770}\,{\scriptsize[0.698, 0.817]} & \textbf{0.902}\,{\scriptsize[0.876, 0.921]} & \textbf{0.780}\,{\scriptsize[0.727, 0.816]} & \textbf{0.968} & 1.00\,{\scriptsize[0.91, 1.06]} & -- \\
 & E-D3DGS & 0.314\,{\scriptsize[0.280, 0.356]} & 0.719\,{\scriptsize[0.634, 0.773]} & 0.822\,{\scriptsize[0.746, 0.868]} & 0.711\,{\scriptsize[0.644, 0.742]} & 0.927 & 0.99\,{\scriptsize[0.88, 1.08]} & +0.064\,{\scriptsize[+0.042, +0.085]} \\
 & 4D-GS & 0.389\,{\scriptsize[0.338, 0.449]} & 0.649\,{\scriptsize[0.570, 0.710]} & 0.788\,{\scriptsize[0.744, 0.830]} & 0.650\,{\scriptsize[0.587, 0.700]} & 0.861 & 1.03\,{\scriptsize[0.90, 1.13]} & +0.139\,{\scriptsize[+0.112, +0.167]} \\
 & RGB only & 0.450\,{\scriptsize[0.396, 0.510]} & 0.637\,{\scriptsize[0.555, 0.696]} & 0.704\,{\scriptsize[0.659, 0.749]} & 0.580\,{\scriptsize[0.519, 0.631]} & 0.844 & 1.04\,{\scriptsize[0.90, 1.19]} & +0.199\,{\scriptsize[+0.174, +0.226]} \\
 & Event-4DGS & 0.371\,{\scriptsize[0.327, 0.435]} & 0.613\,{\scriptsize[0.539, 0.667]} & 0.846\,{\scriptsize[0.783, 0.891]} & 0.635\,{\scriptsize[0.574, 0.680]} & 0.949 & 0.59\,{\scriptsize[0.48, 0.73]} & +0.121\,{\scriptsize[+0.105, +0.137]} \\
\midrule
\multirow{6}{*}{Excavator} & Ours & \textbf{0.322}\,{\scriptsize[0.273, 0.387]} & \textbf{0.748}\,{\scriptsize[0.675, 0.795]} & \textbf{0.810}\,{\scriptsize[0.753, 0.857]} & \textbf{0.694}\,{\scriptsize[0.630, 0.746]} & \textbf{0.969} & 0.92\,{\scriptsize[0.83, 1.03]} & -- \\
 & E-D3DGS & 0.363\,{\scriptsize[0.321, 0.415]} & 0.726\,{\scriptsize[0.637, 0.784]} & 0.750\,{\scriptsize[0.688, 0.801]} & 0.652\,{\scriptsize[0.590, 0.686]} & 0.913 & 0.96\,{\scriptsize[0.84, 1.08]} & +0.041\,{\scriptsize[+0.017, +0.066]} \\
 & 4D-GS & 0.453\,{\scriptsize[0.394, 0.524]} & 0.633\,{\scriptsize[0.538, 0.714]} & 0.695\,{\scriptsize[0.630, 0.747]} & 0.539\,{\scriptsize[0.482, 0.594]} & 0.727 & 1.00\,{\scriptsize[0.85, 1.19]} & +0.131\,{\scriptsize[+0.092, +0.173]} \\
 & RGB only & 0.531\,{\scriptsize[0.472, 0.589]} & 0.572\,{\scriptsize[0.488, 0.642]} & 0.558\,{\scriptsize[0.465, 0.643]} & 0.423\,{\scriptsize[0.363, 0.487]} & 0.708 & 0.98\,{\scriptsize[0.77, 1.29]} & +0.209\,{\scriptsize[+0.160, +0.257]} \\
 & Event-4DGS & 0.407\,{\scriptsize[0.350, 0.480]} & 0.722\,{\scriptsize[0.635, 0.780]} & 0.689\,{\scriptsize[0.609, 0.759]} & 0.606\,{\scriptsize[0.538, 0.667]} & 0.895 & 1.80\,{\scriptsize[0.96, 3.35]} & +0.085\,{\scriptsize[+0.052, +0.121]} \\
\midrule
\multirow{5}{*}{Jeep} & Ours & \textbf{0.236}\,{\scriptsize[0.201, 0.290]} & \textbf{0.809}\,{\scriptsize[0.739, 0.850]} & \textbf{0.894}\,{\scriptsize[0.865, 0.916]} & \textbf{0.798}\,{\scriptsize[0.744, 0.832]} & \textbf{0.974} & 1.01\,{\scriptsize[0.91, 1.08]} & -- \\
 & E-D3DGS & 0.272\,{\scriptsize[0.223, 0.344]} & 0.790\,{\scriptsize[0.704, 0.841]} & 0.866\,{\scriptsize[0.816, 0.902]} & 0.756\,{\scriptsize[0.689, 0.810]} & 0.965 & 1.02\,{\scriptsize[0.91, 1.10]} & +0.036\,{\scriptsize[+0.016, +0.060]} \\
 & 4D-GS & 0.321\,{\scriptsize[0.262, 0.393]} & 0.752\,{\scriptsize[0.659, 0.815]} & 0.833\,{\scriptsize[0.785, 0.872]} & 0.682\,{\scriptsize[0.595, 0.759]} & 0.901 & 1.02\,{\scriptsize[0.90, 1.11]} & +0.085\,{\scriptsize[+0.051, +0.127]} \\
 & RGB only & 0.489\,{\scriptsize[0.432, 0.548]} & 0.579\,{\scriptsize[0.507, 0.628]} & 0.650\,{\scriptsize[0.557, 0.737]} & 0.400\,{\scriptsize[0.328, 0.501]} & 0.867 & 1.02\,{\scriptsize[0.51, 1.70]} & +0.253\,{\scriptsize[+0.204, +0.302]} \\
 & Event-4DGS & 0.270\,{\scriptsize[0.226, 0.334]} & 0.792\,{\scriptsize[0.708, 0.842]} & 0.861\,{\scriptsize[0.809, 0.903]} & 0.779\,{\scriptsize[0.722, 0.817]} & 0.972 & 1.08\,{\scriptsize[0.88, 1.32]} & +0.034\,{\scriptsize[+0.014, +0.056]} \\
\midrule
\multirow{5}{*}{Sunflower} & Ours & \textbf{0.222}\,{\scriptsize[0.187, 0.287]} & \textbf{0.817}\,{\scriptsize[0.738, 0.861]} & \textbf{0.906}\,{\scriptsize[0.862, 0.931]} & \textbf{0.833}\,{\scriptsize[0.779, 0.861]} & \textbf{0.988} & 1.01\,{\scriptsize[0.91, 1.08]} & -- \\
 & E-D3DGS & 0.277\,{\scriptsize[0.247, 0.312]} & 0.742\,{\scriptsize[0.651, 0.798]} & 0.820\,{\scriptsize[0.721, 0.880]} & 0.758\,{\scriptsize[0.708, 0.803]} & 0.934 & 0.98\,{\scriptsize[0.86, 1.07]} & +0.055\,{\scriptsize[+0.008, +0.090]} \\
 & 4D-GS & 0.273\,{\scriptsize[0.234, 0.337]} & 0.760\,{\scriptsize[0.672, 0.816]} & 0.875\,{\scriptsize[0.837, 0.898]} & 0.774\,{\scriptsize[0.720, 0.808]} & 0.908 & 1.01\,{\scriptsize[0.89, 1.11]} & +0.051\,{\scriptsize[+0.038, +0.065]} \\
 & RGB only & 0.293\,{\scriptsize[0.253, 0.359]} & 0.757\,{\scriptsize[0.668, 0.813]} & 0.839\,{\scriptsize[0.787, 0.875]} & 0.746\,{\scriptsize[0.696, 0.782]} & 0.915 & 1.03\,{\scriptsize[0.89, 1.16]} & +0.071\,{\scriptsize[+0.059, +0.084]} \\
 & Event-4DGS & 0.274\,{\scriptsize[0.234, 0.337]} & 0.773\,{\scriptsize[0.698, 0.816]} & 0.862\,{\scriptsize[0.808, 0.905]} & 0.783\,{\scriptsize[0.731, 0.814]} & 0.975 & 0.92\,{\scriptsize[0.82, 1.02]} & +0.052\,{\scriptsize[+0.037, +0.068]} \\
\bottomrule
\end{tabular}
}
\end{table*}

\begin{figure*}[t]
  \centering
  \includegraphics[width=\linewidth]{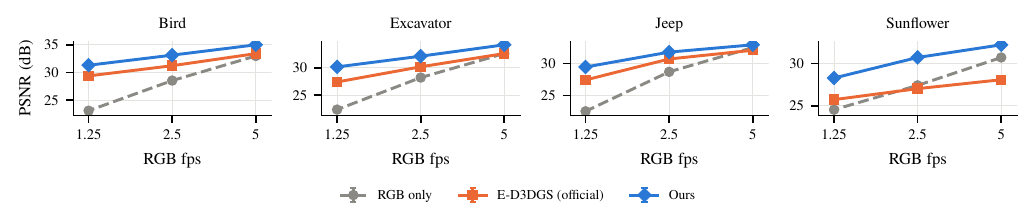}
  \caption{\textbf{PSNR against RGB frame rate} (strict protocol, final iteration; all six
  metrics in \cref{tab:fps}). Ours: the reported rows of \cref{tab:main_scenes} (2.5\,fps) and \cref{tab:main_d}
  (1.25\,fps), and at 5\,fps the configuration of \cref{tab:main_scenes}. Grey: the RGB-only model of \cref{tab:main},
  a separately configured deformable model (matched RGB-only controls: \cref{tab:rgbmatched}). The gap to RGB-only
  training is smallest at 5\,fps on every scene.}
  \label{fig:fps}
\end{figure*}

\begin{figure*}[t]
  \centering
  \includegraphics[width=0.82\linewidth]{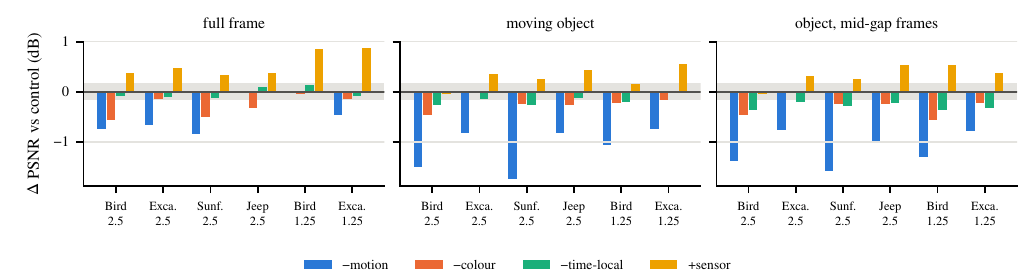}
  \caption{\textbf{Route ablation.} Change in PSNR against the control (our model with the sensor fixed) when the event
  gradient into one route is cut ($-$), or when the sensor route is opened ($+$). Cells: scene and RGB
  frame rate. Grey band: $\pm$\val{noise@rerun_db}\,dB rerun noise at the same initialisation. Change against the control run
  with the same initialisation, averaged over the pairs; all numbers in \cref{tab:routes_full}.}
  \label{fig:routes}
\end{figure*}

\begin{figure}[t]
  \centering
  \includegraphics[width=\linewidth]{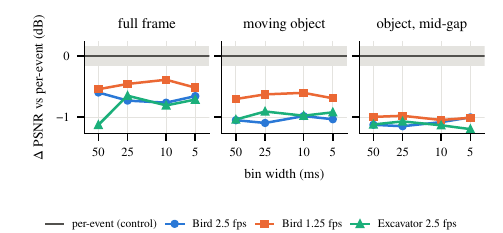}
  \caption{\textbf{Per-event terms vs.\ count integrals.} The same model with the per-event terms and $\Lquiet$ off,
  keeping anchored count integrals at knots spaced by the bin width and CMax; change in PSNR against the control (zero line).
  Grey band: $\pm$\val{noise@rerun_db}\,dB rerun noise. Numbers in \cref{tab:binned}.}
  \label{fig:binned}
\end{figure}

\begin{table*}[t]
  \centering
  \caption{\textbf{Reconstruction and supervision ablations at 2.5\,fps RGB.}
  Strict protocol, final iteration. Each block uses its own control:
  reported configuration (top), fixed-sensor control for rows
  marked $^{\S}$ (including gradient-route changes), and the
  historical reference configuration for rows marked $^{\P}$.
  The latter has learned sensor parameters and piecewise-SLERP
  event-time cameras. The component-stack row compares against this
  reference. The background-only row uses its own matched control.
  These comparisons are not one-at-a-time ablations of the full method.
  In the existing result runs, the Excavator stack uses disabled
  opacity resets, LPIPS-VGG training supervision, and background
  regularisation; Bird and Sunflower stack tests additionally
  compare orbit cameras and these training settings. These are
  descriptions of the evaluated runs, not requirements to tune
  Legato-GS separately for each scene. Evaluation uses LPIPS-Alex.
  $^{\ddagger}$Count-integral runs were made on Bird and Excavator
  only; the Excavator run used a different GPU type from its control.
  Some route ablations on Excavator and Jeep also used a different
  GPU type. ``--'' means not run or not applicable.}
  \label{tab:ablation}
  \small
  \resizebox{\linewidth}{!}{%
\begin{tabular}{l|ccc|ccc|ccc|ccc}
\toprule
 & \multicolumn{3}{c|}{Bird} & \multicolumn{3}{c|}{Excavator} & \multicolumn{3}{c|}{Jeep} & \multicolumn{3}{c}{Sunflower} \\
Method & PSNR$\uparrow$ & LPIPS$\downarrow$ & Obj.$\uparrow$ & PSNR$\uparrow$ & LPIPS$\downarrow$ & Obj.$\uparrow$ & PSNR$\uparrow$ & LPIPS$\downarrow$ & Obj.$\uparrow$ & PSNR$\uparrow$ & LPIPS$\downarrow$ & Obj.$\uparrow$ \\
\midrule
\multicolumn{13}{l}{\textit{Full method}} \\
\textbf{\method} (final configuration) & \mo{33.11} & \mo{0.055} & \mo{26.22} & \mo{32.12} & \mo{0.068} & \mo{26.89} & \mo{31.75} & \mo{0.045} & \mo{26.50} & \mo{30.72} & \mo{0.041} & \mo{24.87} \\
\midrule
\multicolumn{13}{l}{\textit{Event supervision}} \\
RGB only (no events) & \mo{28.52} & \mo{0.084} & \mo{21.58} & \mo{28.21} & \mo{0.075} & \mo{22.80} & \mo{28.68} & \mo{0.062} & \mo{23.12} & \mo{27.41} & \mo{0.062} & \mo{19.57} \\
per-event terms $\rightarrow$ 10\,ms count integrals$^{\S\ddagger}$ & \mo{31.62}\lowseed{1} & \mo{0.065}\lowseed{1} & \mo{25.10}\lowseed{1} & \mo{30.64}\lowseed{1} & \mo{0.086}\lowseed{1} & \mo{25.57}\lowseed{1} & -- & -- & -- & -- & -- & -- \\
\midrule
\multicolumn{13}{l}{\textit{Sensor$^{\S}$}} \\
fixed (calibrated) sensor & \mo{32.36} & \mo{0.062} & \mo{25.99} & \mo{31.38} & \mo{0.091} & \mo{26.48} & \mo{30.42} & \mo{0.058} & \mo{25.39} & \mo{30.38} & \mo{0.050} & \mo{24.60} \\
\midrule
\multicolumn{13}{l}{\textit{Event gradient routes: change against the fixed-sensor control (PSNR, Obj.: dB)}} \\
\quad $-$ event gradient to motion & \mo{\ensuremath{-}0.74} & \mo{\ensuremath{+}0.007} & \mo{\ensuremath{-}1.50} & \mo{\ensuremath{-}0.65} & \mo{\ensuremath{-}0.005} & \mo{\ensuremath{-}0.82} & \mo{\ensuremath{-}0.01} & \mo{\ensuremath{+}0.002} & \mo{\ensuremath{-}0.82} & \mo{\ensuremath{-}0.84} & \mo{\ensuremath{+}0.004} & \mo{\ensuremath{-}1.75} \\
\quad $-$ event gradient to colour (event SH) & \mo{\ensuremath{-}0.57} & \mo{\ensuremath{+}0.005} & \mo{\ensuremath{-}0.47} & \mo{\ensuremath{-}0.13} & \mo{\ensuremath{+}0.003} & \mo{0.00} & \mo{\ensuremath{-}0.32} & \mo{\ensuremath{+}0.002} & \mo{\ensuremath{-}0.26} & \mo{\ensuremath{-}0.51} & \mo{\ensuremath{+}0.004} & \mo{\ensuremath{-}0.24} \\
\quad $-$ event gradient to time-local copies & \mo{\ensuremath{-}0.08} & \mo{\ensuremath{+}0.001} & \mo{\ensuremath{-}0.26} & \mo{\ensuremath{-}0.11} & \mo{\ensuremath{+}0.001} & \mo{\ensuremath{-}0.13} & \mo{\ensuremath{+}0.10} & \mo{0.000} & \mo{\ensuremath{-}0.12} & \mo{\ensuremath{-}0.12} & \mo{\ensuremath{+}0.002} & \mo{\ensuremath{-}0.26} \\
\midrule
\multicolumn{13}{l}{\textit{Event-time cameras}} \\
piecewise SLERP instead of the orbit fit & \mo{32.73} & \mo{0.058} & \mo{25.93} & -- & -- & -- & \mo{31.11} & \mo{0.047} & \mo{26.17} & -- & -- & -- \\
\midrule
\multicolumn{13}{l}{\textit{Final-stack components: change against the base configuration$^{\P}$ (PSNR, Obj.: dB)}} \\
\quad $+$ component stack (Bird, Sunflower: orbit fit, no opacity reset, perceptual loss; Excavator: no opacity reset, perceptual loss, background model) & \mo{\ensuremath{+}0.44} & \mo{\ensuremath{-}0.007} & \mo{\ensuremath{+}0.23} & \mo{\ensuremath{+}0.03} & \mo{\ensuremath{-}0.006} & \mo{\ensuremath{-}0.12} & -- & -- & -- & \mo{\ensuremath{-}0.24} & \mo{\ensuremath{-}0.002} & \mo{\ensuremath{-}0.51} \\
\quad $+$ separate background model only & \mo{\ensuremath{+}0.14}\lowseed{1} & \mo{\ensuremath{+}0.002}\lowseed{1} & \mo{\ensuremath{+}0.08}\lowseed{1} & \mo{\ensuremath{+}0.49}\lowseed{1} & \mo{\ensuremath{-}0.006}\lowseed{1} & \mo{\ensuremath{+}0.20}\lowseed{1} & \mo{\ensuremath{-}0.03}\lowseed{1} & \mo{\ensuremath{+}0.005}\lowseed{1} & \mo{\ensuremath{-}0.18}\lowseed{1} & \mo{\ensuremath{-}0.54}\lowseed{1} & \mo{\ensuremath{+}0.008}\lowseed{1} & \mo{\ensuremath{-}0.97}\lowseed{1} \\
\bottomrule
\end{tabular}%
}

\end{table*}

\subsection{Reconstruction on held-out frames}
\label{sec:exp_onecfg}

\Cref{tab:oneconfig} compares the reported reconstruction results with
E-D3DGS and Event-4DGS on all test frames and on the R subset, which was
not used for validation or component selection. Reporting both sets
allows the reconstruction results to be assessed on frames excluded
from those decisions.

\begin{table*}[t]
  \centering
  \caption{\textbf{Reconstruction on all test frames and the R subset.}
  Four single-pair scenes at 2.5\,fps. Reported \method results are
  compared with E-D3DGS and Event-4DGS on all test frames and on the R
  subset not used for validation or component selection. Bold indicates
  the best result or a result within two standard deviations of the best.}
  \label{tab:oneconfig}
  \small
  \resizebox{\linewidth}{!}{%
\begin{tabular}{l|ccc|ccc|ccc|ccc}
\toprule
 & \multicolumn{3}{c|}{Bird} & \multicolumn{3}{c|}{Excavator} & \multicolumn{3}{c|}{Jeep} & \multicolumn{3}{c}{Sunflower} \\
Method & SSIM$\uparrow$ & LPIPS$\downarrow$ & PSNR$\uparrow$ & SSIM$\uparrow$ & LPIPS$\downarrow$ & PSNR$\uparrow$ & SSIM$\uparrow$ & LPIPS$\downarrow$ & PSNR$\uparrow$ & SSIM$\uparrow$ & LPIPS$\downarrow$ & PSNR$\uparrow$ \\
\midrule
\multicolumn{13}{l}{\textit{All test frames, full frame}} \\
E-D3DGS~\cite{xu2025eventboosted}  & \ms{0.893}{0.001} & \ms{0.082}{0.005} & \ms{31.20}{0.52} & \ms{0.911}{0.004} & \ms{0.108}{0.011} & \ms{30.18}{0.77} & \ms{0.881}{0.001} & \ms{0.063}{0.001} & \ms{30.68}{0.06} & \ms{0.875}{0.001} & \ms{0.111}{0.002} & \ms{27.02}{0.04} \\
Event-4DGS~\cite{xu2025eventboosted} & \ms{0.890}{0.001} & \ms{0.075}{0.001} & \ms{31.56}{0.04} & \ms{0.906}{0.000} & \ms{0.105}{0.001} & \ms{29.81}{0.13} & \ms{0.874}{0.001} & \ms{0.062}{0.001} & \ms{30.15}{0.10} & \ms{0.876}{0.002} & \ms{0.078}{0.002} & \ms{28.05}{0.11} \\
\textbf{Ours} (\cref{tab:main_scenes}) & \best{\ms{0.900}{0.000}} & \best{\ms{0.055}{0.002}} & \best{\ms{33.11}{0.08}} & \best{\ms{0.924}{0.002}} & \best{\ms{0.068}{0.006}} & \best{\ms{32.12}{0.38}} & \best{\ms{0.892}{0.000}} & \best{\ms{0.045}{0.001}} & \best{\ms{31.75}{0.05}} & \best{\ms{0.897}{0.000}} & \best{\ms{0.041}{0.001}} & \best{\ms{30.72}{0.03}} \\
\midrule
\multicolumn{13}{l}{\textit{All test frames, moving object}} \\
E-D3DGS~\cite{xu2025eventboosted}  & \ms{0.733}{0.006} & \ms{0.199}{0.013} & \ms{24.19}{0.63} & \ms{0.784}{0.011} & \ms{0.158}{0.015} & \ms{25.32}{0.83} & \ms{0.731}{0.004} & \ms{0.151}{0.003} & \ms{25.50}{0.08} & \ms{0.677}{0.003} & \ms{0.202}{0.003} & \ms{19.77}{0.11} \\
Event-4DGS~\cite{xu2025eventboosted} & \ms{0.740}{0.000} & \ms{0.181}{0.002} & \ms{25.14}{0.00} & \ms{0.771}{0.001} & \ms{0.158}{0.002} & \ms{25.01}{0.19} & \ms{0.725}{0.003} & \ms{0.157}{0.003} & \ms{25.27}{0.06} & \ms{0.704}{0.001} & \ms{0.132}{0.003} & \ms{21.30}{0.05} \\
\textbf{Ours} (\cref{tab:main_scenes}) & \best{\ms{0.746}{0.002}} & \best{\ms{0.120}{0.002}} & \best{\ms{26.22}{0.08}} & \best{\ms{0.815}{0.005}} & \best{\ms{0.098}{0.006}} & \best{\ms{26.89}{0.26}} & \best{\ms{0.770}{0.002}} & \best{\ms{0.091}{0.002}} & \best{\ms{26.50}{0.11}} & \best{\ms{0.783}{0.004}} & \best{\ms{0.063}{0.004}} & \best{\ms{24.87}{0.10}} \\
\midrule
\multicolumn{13}{l}{\textit{R frames only (never used for validation), full frame}} \\
E-D3DGS~\cite{xu2025eventboosted}  & \ms{0.893}{0.001} & \ms{0.083}{0.005} & \ms{31.20}{0.54} & \ms{0.911}{0.004} & \ms{0.108}{0.011} & \ms{30.15}{0.76} & \ms{0.881}{0.001} & \ms{0.063}{0.001} & \ms{30.66}{0.06} & \ms{0.875}{0.001} & \ms{0.111}{0.002} & \ms{27.02}{0.05} \\
Event-4DGS~\cite{xu2025eventboosted} & \ms{0.890}{0.001} & \ms{0.075}{0.001} & \ms{31.56}{0.02} & \ms{0.906}{0.000} & \ms{0.105}{0.001} & \ms{29.78}{0.13} & \ms{0.874}{0.001} & \ms{0.062}{0.001} & \ms{30.12}{0.09} & \ms{0.876}{0.002} & \ms{0.079}{0.002} & \ms{28.04}{0.11} \\
\textbf{Ours} (\cref{tab:main_scenes}) & \best{\ms{0.900}{0.000}} & \best{\ms{0.055}{0.001}} & \best{\ms{33.13}{0.07}} & \best{\ms{0.923}{0.003}} & \best{\ms{0.069}{0.006}} & \best{\ms{32.08}{0.39}} & \best{\ms{0.892}{0.000}} & \best{\ms{0.045}{0.001}} & \best{\ms{31.74}{0.05}} & \best{\ms{0.897}{0.000}} & \best{\ms{0.041}{0.001}} & \best{\ms{30.74}{0.02}} \\
\midrule
\multicolumn{13}{l}{\textit{R frames only, moving object}} \\
E-D3DGS~\cite{xu2025eventboosted}  & \ms{0.733}{0.006} & \ms{0.199}{0.014} & \ms{24.18}{0.65} & \ms{0.783}{0.011} & \ms{0.158}{0.015} & \ms{25.29}{0.82} & \ms{0.731}{0.004} & \ms{0.151}{0.003} & \ms{25.47}{0.08} & \ms{0.677}{0.003} & \ms{0.202}{0.003} & \ms{19.77}{0.11} \\
Event-4DGS~\cite{xu2025eventboosted} & \ms{0.740}{0.000} & \ms{0.181}{0.002} & \ms{25.12}{0.02} & \ms{0.770}{0.002} & \ms{0.158}{0.002} & \ms{24.98}{0.18} & \ms{0.725}{0.002} & \ms{0.157}{0.003} & \ms{25.24}{0.05} & \ms{0.704}{0.002} & \ms{0.132}{0.002} & \ms{21.28}{0.04} \\
\textbf{Ours} (\cref{tab:main_scenes}) & \best{\ms{0.747}{0.002}} & \best{\ms{0.120}{0.002}} & \best{\ms{26.26}{0.06}} & \best{\ms{0.814}{0.006}} & \best{\ms{0.099}{0.007}} & \best{\ms{26.85}{0.26}} & \best{\ms{0.771}{0.002}} & \best{\ms{0.091}{0.001}} & \best{\ms{26.49}{0.10}} & \best{\ms{0.784}{0.003}} & \best{\ms{0.062}{0.004}} & \best{\ms{24.91}{0.09}} \\
\bottomrule
\end{tabular}%
}

\end{table*}

\subsection{Data integrity and benchmark alignment}
\label{sec:exp_data}

\paragraph{RGB--event registration.}
We estimate alignment using training observations
(\cref{sec:supp_sensor_calibration}). On the released single-pair
benchmark, Bird requires a correction of
$(\val{calib@bird@dx},\val{calib@bird@dy})$\,px and
$\val{calib@bird@offset_ms}$\,ms; Sunflower requires
$(\val{calib@sunflower@dx},\val{calib@sunflower@dy})$\,px and
$\val{calib@sunflower@offset_ms}$\,ms. Registering Bird events
improves the official E-D3DGS result by
$\cmp{official_cal_vs_raw_birdC}$\,dB at 2.5\,fps relative to
raw alignment. All event-guided methods receive the same registered
streams.

\paragraph{Camera poses and evaluation.}
The released COLMAP poses for Jeep are stationary over frames
227--299 despite continuing recorded camera motion; we re-register
these poses and use them for every evaluated method. We evaluate
all non-training frames at the released image resolution (including
$750\times510$ on Bird), and remove events in the $\pm10$\,ms
windows around each test frame from training. The previously
published E-D3DGS Bird number used a different protocol; its
approximately 30-frame, $400\times400$ setting is reproducible
with the released code, while our comparisons use the shared
protocol described above.

\section{Additional results}
\label{sec:supp_additional_results}

We extend the main-paper reconstruction comparison to sparser RGB
sampling, examine the frames furthest from training observations,
and quantify improvements across individual held-out frames.
These analyses complement aggregate image metrics with targeted
evidence about the temporal gaps. All results use the protocol
of \cref{sec:supp_protocol} unless specified otherwise.

\begin{table*}[h]
  \centering
  \caption{\textbf{Single-pair reconstruction at 1.25\,fps RGB.}
  Strict evaluation protocol, as in \cref{tab:main_scenes};
  mean of two runs on RTX 2080 Ti. The evaluated Legato-GS
  checkpoints use event-integrated intermediate targets (P),
  no opacity resets (N), and LPIPS-VGG training supervision (L).
  The recorded configurations also include orbit camera interpolation
  for Bird, Jeep, and Sunflower, and a fourfold dynamic-assignment
  radius on Sunflower. LPIPS-VGG has weight 0.025 from 15k
  on Bird, Excavator, and Jeep, and 0.2 from 5k on Sunflower.
  The intermediate-target loss has weight 0.8. These details identify
  the evaluated checkpoints. Background support, tail-window
  supervision, and event-guided path adjustment were inactive in these runs. Dashes in the ERF-GS row indicate runs that diverged to NaN.}
  \label{tab:main_d}
  \small
  \resizebox{\linewidth}{!}{%
\begin{tabular}{l|ccc|ccc|ccc|ccc}
\toprule
 & \multicolumn{3}{c|}{Bird} & \multicolumn{3}{c|}{Excavator} & \multicolumn{3}{c|}{Jeep} & \multicolumn{3}{c}{Sunflower} \\
Method & PSNR$\uparrow$ & SSIM$\uparrow$ & LPIPS$\downarrow$ & PSNR$\uparrow$ & SSIM$\uparrow$ & LPIPS$\downarrow$ & PSNR$\uparrow$ & SSIM$\uparrow$ & LPIPS$\downarrow$ & PSNR$\uparrow$ & SSIM$\uparrow$ & LPIPS$\downarrow$ \\
\midrule
\multicolumn{13}{l}{\textit{Full frame}} \\
Def3DGS~\cite{yang2024deformable} (RGB only) & \mo{22.60}\lowseed{1} & \mo{0.827}\lowseed{1} & \mo{0.174}\lowseed{1} & \mo{22.95}\lowseed{1} & \mo{0.863}\lowseed{1} & \mo{0.169}\lowseed{1} & \mo{18.19}\lowseed{1} & \mo{0.714}\lowseed{1} & \mo{0.238}\lowseed{1} & \mo{24.66}\lowseed{1} & \mo{0.857}\lowseed{1} & \mo{0.121}\lowseed{1} \\
4D-GS~\cite{wu2024gaussians4d} (RGB only) & \mo{26.97}\lowseed{1} & \mo{0.880}\lowseed{1} & \mo{0.101}\lowseed{1} & \mo{25.87}\lowseed{1} & \mo{0.895}\lowseed{1} & \mo{0.102}\lowseed{1} & \mo{27.57}\lowseed{1} & \mo{0.863}\lowseed{1} & \mo{0.068}\lowseed{1} & \mo{26.52}\lowseed{1} & \best{\mo{0.874}}\lowseed{1} & \mo{0.073}\lowseed{1} \\
Our model, RGB only & \ms{23.08}{0.23} & \ms{0.836}{0.003} & \ms{0.162}{0.005} & \ms{22.36}{0.43} & \ms{0.860}{0.004} & \ms{0.169}{0.014} & \ms{22.53}{0.10} & \ms{0.810}{0.002} & \ms{0.135}{0.002} & \ms{24.52}{0.27} & \ms{0.852}{0.003} & \ms{0.126}{0.007} \\
Event-4DGS~\cite{xu2025eventboosted} & \mo{28.66}\lowseed{1} & \mo{0.861}\lowseed{1} & \mo{0.116}\lowseed{1} & \mo{26.96}\lowseed{1} & \mo{0.866}\lowseed{1} & \mo{0.161}\lowseed{1} & \mo{26.46}\lowseed{1} & \mo{0.827}\lowseed{1} & \mo{0.100}\lowseed{1} & \mo{25.43}\lowseed{1} & \mo{0.837}\lowseed{1} & \mo{0.129}\lowseed{1} \\
E-D3DGS~\cite{xu2025eventboosted} (official) & \mo{29.36}\lowseed{1} & \mo{0.875}\lowseed{1} & \mo{0.101}\lowseed{1} & \mo{27.41}\lowseed{1} & \mo{0.881}\lowseed{1} & \mo{0.143}\lowseed{1} & \mo{27.42}\lowseed{1} & \mo{0.843}\lowseed{1} & \mo{0.099}\lowseed{1} & \mo{25.72}\lowseed{1} & \mo{0.852}\lowseed{1} & \mo{0.126}\lowseed{1} \\
EdMCGS~\cite{wang2026edmcgs} & \mo{27.65}\lowseed{1} & \mo{0.884}\lowseed{1} & \mo{0.102}\lowseed{1} & \mo{24.44}\lowseed{1} & \mo{0.855}\lowseed{1} & \mo{0.220}\lowseed{1} & \mo{23.69}\lowseed{1} & \mo{0.808}\lowseed{1} & \mo{0.207}\lowseed{1} & \mo{26.07}\lowseed{1} & \mo{0.857}\lowseed{1} & \mo{0.123}\lowseed{1} \\
ERF-GS~\cite{bai2026erfgs} & -- & -- & -- & \mo{25.87}\lowseed{1} & \mo{0.847}\lowseed{1} & \mo{0.178}\lowseed{1} & \mo{24.44}\lowseed{1} & \mo{0.806}\lowseed{1} & \mo{0.127}\lowseed{1} & -- & -- & -- \\
\textbf{Ours} & \best{\ms{31.29}{0.09}} & \best{\ms{0.887}{0.000}} & \best{\ms{0.065}{0.001}} & \best{\ms{30.17}{0.17}} & \best{\ms{0.904}{0.001}} & \best{\ms{0.088}{0.002}} & \best{\ms{29.43}{0.05}} & \best{\ms{0.865}{0.001}} & \best{\ms{0.057}{0.002}} & \best{\ms{28.28}{0.02}} & \best{\ms{0.874}{0.000}} & \best{\ms{0.059}{0.001}} \\
\midrule
\multicolumn{13}{l}{\textit{Moving object}} \\
Def3DGS~\cite{yang2024deformable} (RGB only) & \mo{18.41}\lowseed{1} & \mo{0.606}\lowseed{1} & \mo{0.307}\lowseed{1} & \mo{17.98}\lowseed{1} & \mo{0.667}\lowseed{1} & \mo{0.231}\lowseed{1} & \mo{13.44}\lowseed{1} & \mo{0.332}\lowseed{1} & \mo{0.411}\lowseed{1} & \mo{17.37}\lowseed{1} & \mo{0.623}\lowseed{1} & \mo{0.245}\lowseed{1} \\
4D-GS~\cite{wu2024gaussians4d} (RGB only) & \mo{19.68}\lowseed{1} & \mo{0.663}\lowseed{1} & \mo{0.234}\lowseed{1} & \mo{20.30}\lowseed{1} & \mo{0.719}\lowseed{1} & \mo{0.154}\lowseed{1} & \mo{20.71}\lowseed{1} & \mo{0.611}\lowseed{1} & \mo{0.177}\lowseed{1} & \mo{18.86}\lowseed{1} & \mo{0.652}\lowseed{1} & \mo{0.145}\lowseed{1} \\
Our model, RGB only & \ms{18.53}{0.12} & \ms{0.612}{0.005} & \ms{0.287}{0.002} & \ms{17.42}{0.51} & \ms{0.659}{0.008} & \ms{0.234}{0.019} & \ms{17.13}{0.18} & \ms{0.489}{0.012} & \ms{0.276}{0.007} & \ms{17.51}{0.11} & \ms{0.617}{0.003} & \ms{0.247}{0.009} \\
Event-4DGS~\cite{xu2025eventboosted} & \mo{23.32}\lowseed{1} & \mo{0.695}\lowseed{1} & \mo{0.244}\lowseed{1} & \mo{22.47}\lowseed{1} & \mo{0.700}\lowseed{1} & \mo{0.224}\lowseed{1} & \mo{22.20}\lowseed{1} & \mo{0.615}\lowseed{1} & \mo{0.221}\lowseed{1} & \mo{19.79}\lowseed{1} & \mo{0.658}\lowseed{1} & \mo{0.208}\lowseed{1} \\
E-D3DGS~\cite{xu2025eventboosted} (official) & \mo{23.03}\lowseed{1} & \mo{0.704}\lowseed{1} & \mo{0.228}\lowseed{1} & \mo{22.62}\lowseed{1} & \mo{0.723}\lowseed{1} & \mo{0.202}\lowseed{1} & \mo{22.71}\lowseed{1} & \mo{0.635}\lowseed{1} & \mo{0.227}\lowseed{1} & \mo{19.24}\lowseed{1} & \mo{0.653}\lowseed{1} & \mo{0.223}\lowseed{1} \\
EdMCGS~\cite{wang2026edmcgs} & \mo{20.00}\lowseed{1} & \mo{0.687}\lowseed{1} & \mo{0.259}\lowseed{1} & \mo{19.36}\lowseed{1} & \mo{0.650}\lowseed{1} & \mo{0.332}\lowseed{1} & \mo{18.85}\lowseed{1} & \mo{0.525}\lowseed{1} & \mo{0.419}\lowseed{1} & \mo{19.08}\lowseed{1} & \mo{0.662}\lowseed{1} & \mo{0.210}\lowseed{1} \\
ERF-GS~\cite{bai2026erfgs} & -- & -- & -- & \mo{21.94}\lowseed{1} & \mo{0.670}\lowseed{1} & \mo{0.245}\lowseed{1} & \mo{20.13}\lowseed{1} & \mo{0.561}\lowseed{1} & \mo{0.260}\lowseed{1} & -- & -- & -- \\
\textbf{Ours} & \best{\ms{24.44}{0.11}} & \best{\ms{0.715}{0.002}} & \best{\ms{0.158}{0.001}} & \best{\ms{25.02}{0.06}} & \best{\ms{0.771}{0.002}} & \best{\ms{0.130}{0.004}} & \best{\ms{23.99}{0.16}} & \best{\ms{0.676}{0.010}} & \best{\ms{0.135}{0.003}} & \best{\ms{21.27}{0.02}} & \best{\ms{0.705}{0.001}} & \best{\ms{0.123}{0.001}} \\
\bottomrule
\end{tabular}%
}

\end{table*}

\paragraph{Reconstruction at 1.25\,fps.}
\Cref{tab:main_d} examines an 800\,ms gap between sparse RGB
training frames. Legato-GS achieves the highest full-frame and
moving-object PSNR and the lowest LPIPS on all four scenes among
the evaluated methods. These observations extend the main-paper
comparison to a setting with less frequent RGB supervision.

\begin{table*}[h]
  \centering
  \caption{\textbf{Mid-gap reconstruction.} Full-frame and
  moving-object metrics at held-out timestamps furthest from the
  nearest RGB training frames, using the 2.5\,fps runs and masks
  of \cref{tab:main}. Dashes in the ERF-GS row indicate runs that diverged to NaN.}
  \label{tab:main_midgap}
  \small
  \resizebox{\linewidth}{!}{%
\begin{tabular}{l|ccc|ccc|ccc|ccc}
\toprule
 & \multicolumn{3}{c|}{Bird} & \multicolumn{3}{c|}{Excavator} & \multicolumn{3}{c|}{Jeep} & \multicolumn{3}{c}{Sunflower} \\
Method & PSNR$\uparrow$ & SSIM$\uparrow$ & LPIPS$\downarrow$ & PSNR$\uparrow$ & SSIM$\uparrow$ & LPIPS$\downarrow$ & PSNR$\uparrow$ & SSIM$\uparrow$ & LPIPS$\downarrow$ & PSNR$\uparrow$ & SSIM$\uparrow$ & LPIPS$\downarrow$ \\
\midrule
\multicolumn{13}{l}{\textit{Full frame, mid-gap frames}} \\
Def3DGS~\cite{yang2024deformable} (RGB only) & \mo{25.45}\lowseed{1} & \mo{0.869}\lowseed{1} & \mo{0.120}\lowseed{1} & \mo{22.73}\lowseed{1} & \mo{0.885}\lowseed{1} & \mo{0.142}\lowseed{1} & \mo{25.84}\lowseed{1} & \mo{0.857}\lowseed{1} & \mo{0.099}\lowseed{1} & \mo{25.83}\lowseed{1} & \mo{0.874}\lowseed{1} & \mo{0.098}\lowseed{1} \\
4D-GS~\cite{wu2024gaussians4d} (RGB only) & \mo{28.75}\lowseed{1} & \mo{0.892}\lowseed{1} & \mo{0.084}\lowseed{1} & \mo{28.22}\lowseed{1} & \mo{0.912}\lowseed{1} & \mo{0.084}\lowseed{1} & \mo{30.21}\lowseed{1} & \mo{0.885}\lowseed{1} & \mo{0.052}\lowseed{1} & \mo{26.13}\lowseed{1} & \mo{0.878}\lowseed{1} & \mo{0.075}\lowseed{1} \\
Our model, RGB only & \ms{26.86}{0.35} & \ms{0.877}{0.002} & \ms{0.105}{0.003} & \ms{26.56}{0.48} & \ms{0.904}{0.004} & \ms{0.093}{0.011} & \ms{27.74}{0.34} & \ms{0.869}{0.002} & \ms{0.070}{0.005} & \ms{26.25}{0.03} & \ms{0.877}{0.000} & \ms{0.076}{0.002} \\
Event-4DGS~\cite{xu2025eventboosted} & \ms{30.56}{0.04} & \ms{0.884}{0.001} & \ms{0.086}{0.000} & \ms{28.87}{0.09} & \ms{0.898}{0.001} & \ms{0.119}{0.002} & \ms{29.41}{0.07} & \ms{0.866}{0.000} & \ms{0.068}{0.000} & \ms{27.20}{0.20} & \ms{0.870}{0.004} & \ms{0.092}{0.004} \\
E-D3DGS~\cite{xu2025eventboosted} (official) & \ms{30.57}{0.42} & \ms{0.891}{0.001} & \ms{0.090}{0.005} & \ms{29.53}{0.63} & \ms{0.906}{0.003} & \ms{0.120}{0.011} & \ms{30.22}{0.07} & \ms{0.877}{0.001} & \ms{0.067}{0.001} & \ms{26.88}{0.06} & \ms{0.874}{0.001} & \ms{0.120}{0.004} \\
EdMCGS~\cite{wang2026edmcgs} & \ms{29.40}{0.18} & \ms{0.894}{0.004} & \ms{0.098}{0.008} & \ms{27.02}{0.18} & \ms{0.884}{0.002} & \ms{0.167}{0.004} & \ms{26.15}{0.27} & \ms{0.839}{0.005} & \ms{0.167}{0.010} & \ms{26.83}{0.20} & \ms{0.872}{0.003} & \ms{0.099}{0.011} \\
ERF-GS~\cite{bai2026erfgs} & -- & -- & -- & \mo{27.64}\lowseed{1} & \mo{0.879}\lowseed{1} & \mo{0.143}\lowseed{1} & \mo{26.94}\lowseed{1} & \mo{0.847}\lowseed{1} & \mo{0.092}\lowseed{1} & -- & -- & -- \\
\textbf{Ours} & \best{\ms{32.18}{0.03}} & \best{\ms{0.897}{0.000}} & \best{\ms{0.064}{0.001}} & \best{\ms{31.18}{0.21}} & \best{\ms{0.919}{0.001}} & \best{\ms{0.077}{0.003}} & \best{\ms{31.31}{0.01}} & \best{\ms{0.888}{0.000}} & \best{\ms{0.047}{0.000}} & \best{\ms{29.92}{0.09}} & \best{\ms{0.893}{0.001}} & \best{\ms{0.048}{0.001}} \\
\midrule
\multicolumn{13}{l}{\textit{Moving object, mid-gap frames}} \\
Def3DGS~\cite{yang2024deformable} (RGB only) & \mo{19.47}\lowseed{1} & \mo{0.649}\lowseed{1} & \mo{0.261}\lowseed{1} & \mo{18.10}\lowseed{1} & \mo{0.710}\lowseed{1} & \mo{0.207}\lowseed{1} & \mo{20.35}\lowseed{1} & \mo{0.646}\lowseed{1} & \mo{0.199}\lowseed{1} & \mo{18.05}\lowseed{1} & \mo{0.641}\lowseed{1} & \mo{0.206}\lowseed{1} \\
4D-GS~\cite{wu2024gaussians4d} (RGB only) & \mo{20.65}\lowseed{1} & \mo{0.681}\lowseed{1} & \mo{0.214}\lowseed{1} & \mo{22.40}\lowseed{1} & \mo{0.757}\lowseed{1} & \mo{0.127}\lowseed{1} & \mo{23.17}\lowseed{1} & \mo{0.686}\lowseed{1} & \mo{0.138}\lowseed{1} & \mo{17.87}\lowseed{1} & \mo{0.635}\lowseed{1} & \mo{0.154}\lowseed{1} \\
Our model, RGB only & \ms{20.09}{0.18} & \ms{0.660}{0.003} & \ms{0.231}{0.002} & \ms{21.28}{0.26} & \ms{0.749}{0.006} & \ms{0.135}{0.004} & \ms{22.04}{0.27} & \ms{0.676}{0.004} & \ms{0.140}{0.008} & \ms{18.07}{0.04} & \ms{0.634}{0.001} & \ms{0.160}{0.006} \\
Event-4DGS~\cite{xu2025eventboosted} & \ms{24.05}{0.01} & \ms{0.724}{0.000} & \ms{0.210}{0.001} & \ms{23.98}{0.18} & \ms{0.750}{0.001} & \ms{0.180}{0.000} & \ms{24.72}{0.06} & \ms{0.708}{0.003} & \ms{0.168}{0.003} & \ms{20.33}{0.10} & \ms{0.688}{0.002} & \ms{0.159}{0.004} \\
E-D3DGS~\cite{xu2025eventboosted} (official) & \ms{23.38}{0.50} & \ms{0.725}{0.004} & \ms{0.223}{0.012} & \ms{24.62}{0.69} & \ms{0.771}{0.009} & \ms{0.173}{0.015} & \ms{25.02}{0.12} & \ms{0.714}{0.005} & \ms{0.160}{0.003} & \ms{19.77}{0.11} & \ms{0.685}{0.003} & \ms{0.212}{0.005} \\
EdMCGS~\cite{wang2026edmcgs} & \ms{21.16}{0.01} & \ms{0.718}{0.003} & \ms{0.266}{0.012} & \ms{21.57}{0.25} & \ms{0.709}{0.006} & \ms{0.263}{0.005} & \ms{20.53}{0.61} & \ms{0.578}{0.022} & \ms{0.394}{0.018} & \ms{19.22}{0.04} & \ms{0.669}{0.001} & \ms{0.179}{0.021} \\
ERF-GS~\cite{bai2026erfgs} & -- & -- & -- & \mo{23.49}\lowseed{1} & \mo{0.724}\lowseed{1} & \mo{0.201}\lowseed{1} & \mo{22.21}\lowseed{1} & \mo{0.656}\lowseed{1} & \mo{0.202}\lowseed{1} & -- & -- & -- \\
\textbf{Ours} & \best{\ms{24.99}{0.01}} & \best{\ms{0.727}{0.000}} & \best{\ms{0.146}{0.001}} & \best{\ms{25.87}{0.06}} & \best{\ms{0.799}{0.002}} & \best{\ms{0.113}{0.002}} & \best{\ms{26.02}{0.03}} & \best{\ms{0.756}{0.001}} & \best{\ms{0.098}{0.002}} & \best{\ms{23.32}{0.18}} & \best{\ms{0.760}{0.005}} & \best{\ms{0.080}{0.003}} \\
\bottomrule
\end{tabular}%
}

\end{table*}

\paragraph{Intermediate reconstruction.}
\Cref{tab:main_midgap} focuses on the weakest directly observed
portion of each RGB gap. Legato-GS has the highest moving-object
PSNR and lowest moving-object LPIPS on all four scenes at these
mid-gap timestamps, consistent with the usefulness of asynchronous
measurements between RGB observations.

\paragraph{Frame-level reliability.}
Aggregate reconstruction metrics do not show whether improvements
are spread across test frames. We therefore compare Legato-GS to
the event baseline with the highest full-frame PSNR for each scene
or clip. \Cref{tab:stats} gives paired mean per-frame differences,
90\% block-bootstrap intervals, and the fraction of frames on
which Legato-GS performs better. Temporal correlation is handled
by \val{rv@stats@boot_n} resamples of blocks of
\val{rv@stats@block} consecutive frames within each camera.
On single-pair scenes we average per-frame values over runs before
comparison. The interval favours Legato-GS in
\val{rv@stats@cells_excl0} of \val{rv@stats@cells_n} cells;
the exception is \val{rv@stats@incl0_where}. The lowest win rate
is \val{rv@stats@min_win}\% (\val{rv@stats@min_win_where}).
These intervals concern the selection of test frames, not variation
across training runs, which is reported separately in
\cref{tab:main_scenes}.

\IfFileExists{sections/review/proof_margins.tex}{
\paragraph{Run-to-run variation.}
On the single-pair scenes (\cref{tab:main}), the run-to-run standard deviation of \method is at most 0.002 in SSIM,
at most 0.006 in LPIPS and 0.03--0.38\,dB in PSNR, while its lead over E-D3DGS is 0.007--0.022 in SSIM, 0.018--0.070
in LPIPS and 1.07--3.70\,dB in PSNR (mean 2.16\,dB). On Excavator, the scene with the largest spread for both
methods, each lead is more than twice the combined standard deviation of the two (SSIM 2.9, LPIPS 3.2, PSNR 2.3
times). On the rig, rerunning \method on a different GPU type changes full-frame SSIM by at most 0.001 and PSNR by at
most 0.14\,dB on any clip and leaves LPIPS unchanged at the reported precision (\cref{tab:rig_all}, control row),
against a lead over E-D3DGS of 0.005--0.030 in SSIM, 0.013--0.065 in LPIPS and 1.08--3.63\,dB in PSNR (mean
2.32\,dB).
}{}

\begin{table*}[t]
  \centering
  \caption{\textbf{Paired frame-level differences} (strict protocol): Ours $-$ competitor, mean over test frames with
  a 90\,\% block-bootstrap interval in brackets, and the share of frames on which Ours is better (win rate).
  Competitor: the event baseline with the highest full-frame PSNR on that scene or clip. Single-pair scenes at
  2.5\,fps, per-frame values averaged over runs; rig clips at 2.5\,Hz, four cameras pooled. Frame counts in
  brackets. $^{\ddagger}$Non-finite-step guard active, as in \cref{tab:rig_all}.}
  \label{tab:stats}
  \resizebox{\linewidth}{!}{%
\begin{tabular}{llcccccc}
\toprule
Cell & vs.\ (frames) & SSIM$\uparrow$ & LPIPS$\downarrow$ & Obj.\,SSIM$\uparrow$ & Obj.\,LPIPS$\downarrow$ & PSNR$\uparrow$ & Obj.\,PSNR$\uparrow$ \\
\midrule
\multicolumn{8}{l}{\textit{Single pair, 2.5\,fps, strict: Ours (\cref{tab:main_scenes}) $-$ strongest event baseline of the scene (highest full-frame PSNR), per-frame seed means}} \\
Bird & Event-4DGS (262) & +0.0101 [+0.0078, +0.0126] & $-$0.0199 [$-$0.0216, $-$0.0182] & +0.0067 [$-$0.0002, +0.0139] & $-$0.0608 [$-$0.0660, $-$0.0555] & +1.55 [+1.32, +1.81] & +1.08 [+0.85, +1.32] \\
 & \quad win rate & 95\,\% & 99\,\% & 63\,\% & 100\,\% & 95\,\% & 83\,\% \\
Excavator & E-D3DGS (227) & +0.0126 [+0.0110, +0.0140] & $-$0.0397 [$-$0.0443, $-$0.0351] & +0.0313 [+0.0265, +0.0360] & $-$0.0599 [$-$0.0689, $-$0.0515] & +1.94 [+1.63, +2.24] & +1.58 [+1.26, +1.90] \\
 & \quad win rate & 98\,\% & 99\,\% & 97\,\% & 99\,\% & 95\,\% & 90\,\% \\
Jeep & E-D3DGS (262) & +0.0108 [+0.0075, +0.0147] & $-$0.0188 [$-$0.0225, $-$0.0156] & +0.0389 [+0.0277, +0.0508] & $-$0.0596 [$-$0.0695, $-$0.0508] & +1.07 [+0.80, +1.39] & +1.00 [+0.73, +1.29] \\
 & \quad win rate & 96\,\% & 100\,\% & 92\,\% & 100\,\% & 93\,\% & 88\,\% \\
Sunflower & Event-4DGS (262) & +0.0202 [+0.0194, +0.0211] & $-$0.0372 [$-$0.0390, $-$0.0355] & +0.0793 [+0.0748, +0.0837] & $-$0.0696 [$-$0.0773, $-$0.0620] & +2.67 [+2.53, +2.82] & +3.57 [+3.29, +3.86] \\
 & \quad win rate & 100\,\% & 100\,\% & 100\,\% & 100\,\% & 100\,\% & 100\,\% \\
\midrule
\multicolumn{8}{l}{\textit{Rig, 2.5\,Hz, strict, 4 cameras pooled: Ours $-$ strongest event baseline of the clip (highest full-frame PSNR)}} \\
Tube roll & Event-4DGS\nanguard{} (192) & +0.0100 [+0.0076, +0.0126] & $-$0.0245 [$-$0.0278, $-$0.0215] & +0.0374 [+0.0288, +0.0465] & $-$0.0424 [$-$0.0479, $-$0.0371] & +1.58 [+1.13, +2.07] & +1.69 [+1.21, +2.21] \\
 & \quad win rate & 90\,\% & 100\,\% & 90\,\% & 100\,\% & 90\,\% & 89\,\% \\
Kick-ups & E-D3DGS (188) & +0.0052 [+0.0040, +0.0064] & $-$0.0126 [$-$0.0136, $-$0.0116] & +0.0295 [+0.0221, +0.0372] & $-$0.0456 [$-$0.0496, $-$0.0415] & +1.08 [+0.81, +1.36] & +1.24 [+0.93, +1.55] \\
 & \quad win rate & 88\,\% & 100\,\% & 86\,\% & 100\,\% & 81\,\% & 82\,\% \\
Drop toys & EdMCGS (180) & +0.0015 [+0.0003, +0.0025] & $-$0.0102 [$-$0.0120, $-$0.0083] & +0.0190 [+0.0079, +0.0303] & $-$0.0343 [$-$0.0398, $-$0.0284] & +1.68 [+1.36, +2.03] & +2.25 [+1.76, +2.78] \\
 & \quad win rate & 73\,\% & 94\,\% & 66\,\% & 92\,\% & 89\,\% & 91\,\% \\
Plant, coloured light & Event-4DGS\nanguard{} (180) & +0.0187 [+0.0165, +0.0212] & $-$0.0201 [$-$0.0233, $-$0.0171] & +0.0442 [+0.0395, +0.0496] & $-$0.0362 [$-$0.0416, $-$0.0312] & +2.51 [+2.19, +2.82] & +2.73 [+2.41, +3.06] \\
 & \quad win rate & 100\,\% & 100\,\% & 100\,\% & 100\,\% & 100\,\% & 100\,\% \\
Plant, white light & E-D3DGS\nanguard{} (180) & +0.0071 [+0.0061, +0.0082] & $-$0.0170 [$-$0.0202, $-$0.0139] & +0.0433 [+0.0354, +0.0513] & $-$0.0380 [$-$0.0459, $-$0.0303] & +1.43 [+1.27, +1.59] & +2.37 [+2.12, +2.62] \\
 & \quad win rate & 100\,\% & 100\,\% & 99\,\% & 100\,\% & 99\,\% & 98\,\% \\
Fan blades & E-D3DGS (180) & +0.0306 [+0.0266, +0.0349] & $-$0.0642 [$-$0.0690, $-$0.0597] & +0.1007 [+0.0893, +0.1116] & $-$0.0991 [$-$0.1081, $-$0.0902] & +3.53 [+3.13, +3.93] & +4.31 [+3.89, +4.74] \\
 & \quad win rate & 99\,\% & 100\,\% & 99\,\% & 100\,\% & 99\,\% & 99\,\% \\
\bottomrule
\end{tabular}%
}

\end{table*}


\section{Real rig}
\label{sec:supp_rig}

\begin{figure*}[t]
  \centering
  \includegraphics[width=\linewidth]{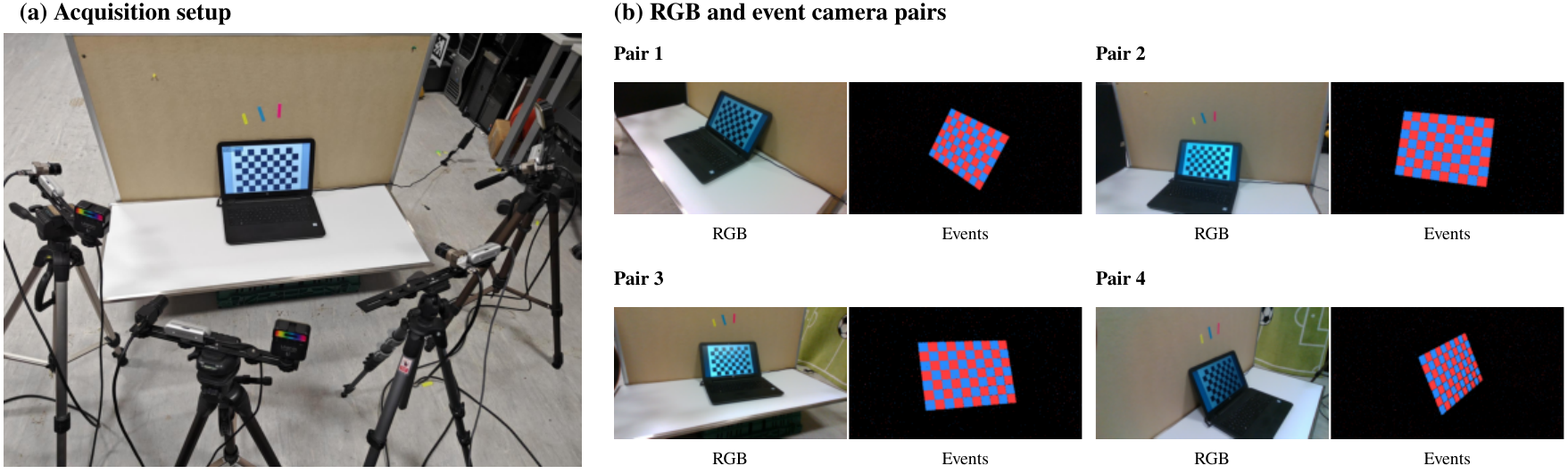}
  \caption{\textbf{Acquisition setup and camera views.} The RGB and event cameras in each pair observe the flashing calibration target from nearby viewpoints. Event images are cropped around the target.}
  \label{fig:rig_details}
\end{figure*}

\subsection{Dataset acquisition and processing}
\label{sec:supp_acq}

\paragraph{Cameras.}
The rig has four RGB--event pairs on separate tripods arranged on a forward arc around the scene.
Each pair mounts a RealSense D435-series colour camera (four D435i) rigidly beside an event camera, 
side by side.
The calibrated distances between the two optical centres of a pair are 4.0--5.9\,cm sideways and 1.9--4.7\,cm along the
optical axis, and were checked against tape measurements.
The event cameras are Prophesee EVK4 on all four pairs, recording at $1280\times720$.
After calibration the focus and aperture rings are taped and the cables strain-relieved, and the cameras are moved
only together with their tripod. All eight cameras connect to one host computer over USB\,3, spread over several
controllers without hubs, and a single recorder starts all of them.

\paragraph{Capture settings.}
RGB is recorded at the native $1920\times1080$ and 30\,fps as lossless PNG, with every automatic mode off. Exposure is
fixed at 14\,ms and gain at 64. White balance is allowed to converge for 4\,s on the starting lighting and then frozen,
because no fixed colour temperature reproduced the converged colour on these cameras. A white board seen by all four
RGB cameras at the start of each take records the colour reference. The RealSense infrared projector is off, since the
event cameras respond to its pattern. None of the six evaluation takes dropped an RGB frame.
The event cameras use factory-default biases with the event-rate controller off, and stream their native raw format
to disk together with a log that pairs event-camera time with host time. One or two hot pixels per event camera are
masked in the sensor before recording. Events are decoded with OpenEB~5.2 and the vendors' camera plugins.

\paragraph{Temporal alignment.}
The cameras share no hardware clock. Each take starts and ends with a few static seconds and a timing marker: a laptop
screen seen by all eight cameras shows white for 200\,ms, black 300, white 200, black 300 and white 500\,ms, giving six
edges whose unequal last flash fixes their order.
The common clock is the first event camera mapped to host time. Every event camera is mapped to host time by a linear
fit to its clock log, then offset so that the onsets of its event-rate response to the six edges, inside the screen
region, match those of the reference camera; the offset is interpolated linearly between the two markers, which
corrects clock drift. Every RGB camera is mapped by a linear fit of its frame timestamps, which removes host-time
jitter of up to 4\,ms, plus the mid-exposure delay that best explains the partly exposed frames at each marker given the
event-timed edges and the 14\,ms exposure.
On the six evaluation takes, the markers are 66--105\,s apart, and the event edges agree with the reference after this
model to within 0.3--1.6\,ms rms for pairs 1--3 and 0.9--2.4\,ms for pair 4, whose screen view is oblique (pooled over
both polarities; within each polarity the spread is lower, e.g.\ 0.8\,ms on Fan blades). A marker
where an RGB camera has no partly exposed frame is filled in from that camera's other marker and the drift of the other
RGB cameras, and must stay inside its feasible interval. Remaining offsets are estimated by the event pre-correction
below.

\paragraph{Calibration and camera poses.}
Each pair is calibrated once with a checkerboard ($9\times6$ inner corners, 25\,mm squares) shown on a laptop screen
that inverts every square several times per second, so the board produces events without moving
(\cref{fig:rig_details}). An event image per pose is built by stacking the individual inversion bursts with alternating
sign, which detects the board more reliably than summing the window. RGB intrinsics keep the factory focal length and
principal point and refine two radial distortion terms; event intrinsics are estimated. A fixed-intrinsics stereo
calibration with robust pose rejection gives 0.56--0.84\,px reprojection RMS and 1.3--1.8\,px 95th-percentile
epipolar error over the four pairs. One pair failed a rigidity check (the rotations from the two halves of a session
differed by 2.3$^\circ$); it was re-mounted and recalibrated, and the session used was the one with the lowest error
on held-out board poses at the working distance.
The pair-4 event lens was refocused on the second capture day and that pair recalibrated a day later. Drop toys uses
the new pair-4 calibration; the three clips of the refocus day (both Plant clips and Fan blades) use the calibration
made before the refocus, and the event pre-correction below absorbs the resulting image offset of the pair-4 event camera (10--13\,px).
After any tripod move, a board walk places the cameras in one metric frame: 17--23 synchronised RGB snapshots of a
static checkerboard carried through the action area (a printed board with 76.25\,mm squares for the wide layouts, the
laptop board for the close layouts), solved jointly for the four RGB poses with RGB reprojection RMS
0.55--1.32\,px. The world frame is that of the third RGB camera, and each event camera's pose is its RGB camera's pose
composed with the pair calibration. The outermost cameras are 2.6--3.7\,m apart in the two wide layouts and 1.2--1.4\,m
in the two close ones.
Fan blades was recorded about two hours after the two Plant clips, which share its board walk; by then the RGB views
disagreed with the board-walk poses by about 33\,px, so the rig had shifted. We re-estimated the rotations of three RGB cameras (2.3, 0.5 and 3.4$^\circ$)
from static landmarks in the training frames, which brings the held-out landmark error to 2.3\,px (median), and every
method's Fan blades row is trained and evaluated on these poses.

\paragraph{From takes to clips.}
Each evaluation clip is one 6--6.4\,s window of a longer take, placed on the common clock away from both markers, where
the action is fully inside all four views and no event camera exceeds 8\,M events/s in any 100\,ms window.
Frames come from one 10\,Hz grid shared by all cameras and anchored at the clip's first RGB frame; each camera takes
its 30\,fps frame nearest each grid point by mid-exposure time. Every fourth grid point is a training frame (2.5\,Hz)
and the three in between, 100, 200 and 300\,ms later, are test frames (\cref{tab:rig_data}); no other frame enters the
clip. RGB is downsampled by an exact $2\times2$ box filter to $960\times540$, with the intrinsics scaled to match, and
undistorted to a pinhole camera with a centred principal point. Events keep their full timestamps and $1280\times720$
resolution; only their pixel coordinates are mapped, through a per-pixel lookup table, to an undistorted event camera
with a centred principal point and its own pose.
Initial points are triangulated with COLMAP from the training frames only, with the calibrated poses held fixed; a clip
with too few points starts from random points in the cameras' common volume.
Each event camera's initial contrast thresholds come from the start marker, outside the clip: the log-intensity step of
the screen in the paired RGB camera divided by the median number of events per screen pixel per edge, separately for
ON and OFF edges.

\paragraph{Checks.}
Before any training run, every clip passes five checks: the decoded event count in the window equals the count in the
recorder's clock log, timestamps are monotone and masked pixels are silent; the marker residuals above stay within
1.5\,ms (pairs 1--3) and 4\,ms (pair 4), measured within each polarity; a static checkerboard in the scene, triangulated with the fixed poses,
reprojects within 2\,px in every RGB view that sees it, and projected RGB edges are checked visually against the events;
the event-rate limit holds; and the data loader reproduces the converter's split, with no test frame, evaluation mask or
withheld event reaching a training loss.

\paragraph{Scenes and benchmark.}
The six evaluation clips include rolling objects, moving plants under white and coloured lighting, and fan blades.
The people appearing in Kick-ups and Tube roll consented to being recorded. The
cameras observe the same scene from four viewpoints, and moving-object masks support foreground evaluation. RGB frames
are sampled from a common temporal lattice, with the remaining lattice frames used for evaluation. The main protocol
uses sparse RGB and withholds events around test-frame timestamps. Per-clip frame counts are listed in
\cref{tab:rig_data} and further evaluation details appear in \cref{sec:supp_protocol}.

\paragraph{Event pre-correction (evcorr).}
Before training, each event camera of a clip receives a registration shift (up to 18 event pixels) and a clock
offset (up to 36\,ms), the clip a
shared rolling-shutter row delay, and a camera its contrast threshold rescaled only where the data reject the nominal
value. All are estimated against reference renders of the clip's RGB-only model, trained on its training RGB frames
only and without events, rendered in each event camera at its training times and $\pm$15\,ms around them. The
estimate reads only events that are training events on both the raw and the corrected timeline: the $\pm$10\,ms
windows around test frames are removed on both. No test frame or evaluation mask is opened. Every event method in
the rig tables receives the same corrected events unless a row says ``raw''.

\begin{table}[h]
  \centering
  \caption{\textbf{Rig clips.} Top: lattice, train and test frames per camera; test frames are the lattice frames not
  used for training. Bottom: capture of each clip. Layout: the board walk of the take (W: wide, printed board; C: close,
  laptop board) and the distance between the outermost cameras. Board RMS: RGB reprojection RMS of the board walk over
  the four cameras. Edge rms: event-marker residual of pairs 2--4 against pair 1 after the clock model, pooled over
  polarities. Event rate: mean over the whole take, range over the four event cameras. $^{*}$Poses refined from static
  landmarks (\cref{sec:supp_acq}).}
  \label{tab:rig_data}
  \footnotesize
  \resizebox{\linewidth}{!}{
\begin{tabular}{llcccccc}
\toprule
Clip & Content & Seconds & Lattice & Train & Test & Event cams & Events (M) \\
\midrule
Tube roll & tube rolling on the floor & 6.4 & 64 & 16 & 48 & 4 & 40.5 \\
Kick-ups & ball kick-ups & 6.3 & 63 & 16 & 47 & 4 & 31.8 \\
Drop toys & toys dropped & 6.1 & 61 & 16 & 45 & 4 & 32.5 \\
Plant, coloured light & plant in moving air, coloured light & 6.1 & 61 & 16 & 45 & 4 & 25.9 \\
Plant, white light & plant in moving air & 6.1 & 61 & 16 & 45 & 4 & 24.1 \\
Fan blades & fan blades & 6.1 & 61 & 16 & 45 & 4 & 49.0 \\
\bottomrule
\end{tabular}
}\par\medskip
  \resizebox{\linewidth}{!}{%
  \begin{tabular}{lcccc}
    \toprule
    Clip & Layout & Board RMS (px) & Edge rms (ms) & Event rate (M/s) \\
    \midrule
    Tube roll & W, 2.6\,m & 0.90--1.32 & 0.34 / 0.44 / 2.43 & 1.0--2.8 \\
    Kick-ups & W, 3.7\,m & 0.90--1.27 & 0.86 / 0.91 / 2.06 & 0.6--2.1 \\
    Drop toys & C, 1.4\,m & 0.55--0.92 & 1.44 / 1.08 / 1.73 & 1.3--2.3 \\
    Plant, coloured light & C, 1.2\,m & 0.67--1.30 & 1.27 / 1.06 / 1.05 & 0.5--6.1 \\
    Plant, white light & C, 1.2\,m & 0.67--1.30 & 1.05 / 0.90 / 0.88 & 0.8--2.4 \\
    Fan blades & C, 1.2\,m$^{*}$ & 0.67--1.30$^{*}$ & 1.59 / 1.00 / 1.11 & 1.2--3.5 \\
    \bottomrule
  \end{tabular}}
\end{table}

\begin{table*}[h]
  \centering
  \caption{\textbf{All rig rows.} Evcorr: events pre-corrected from RGB renders;
  raw events: uncorrected. E-D3DGS uses the rig adapter of \cref{sec:supp_protocol} (Rig adapters) and, where the
  released run collapsed, the NaN guard; ``--'' in the NaN-collapsed row: the released run is finite and is the E-D3DGS row.
  $^{\ddagger}$Non-finite-step guard active: for E-D3DGS the released run diverged to NaN and the cell is the rerun
  with the guard; for Event-4DGS the guard skipped or zeroed non-finite updates during training. The same mark is used in \cref{tab:rig}.
  Ablations: one switch off the \method row of each clip (same code and settings), trained on a different GPU type
  from that row, so they are read against the control, the \method row rerun on the ablation GPU.
  The shared-configuration rig comparison uses tail-window sampling
  (T) and event/contrast-loss annealing (EA) on all six clips,
  evaluated on the GPU type of the corresponding \method row.}
  \label{tab:rig_all}
  \small
  \resizebox{\linewidth}{!}{%
\begin{tabular}{l|ccc|ccc|ccc|ccc|ccc|ccc}
\toprule
 & \multicolumn{3}{c|}{Tube roll} & \multicolumn{3}{c|}{Kick-ups} & \multicolumn{3}{c|}{Drop toys} & \multicolumn{3}{c|}{Plant, coloured light} & \multicolumn{3}{c|}{Plant, white light} & \multicolumn{3}{c}{Fan blades} \\
Method & PSNR$\uparrow$ & SSIM$\uparrow$ & LPIPS$\downarrow$ & PSNR$\uparrow$ & SSIM$\uparrow$ & LPIPS$\downarrow$ & PSNR$\uparrow$ & SSIM$\uparrow$ & LPIPS$\downarrow$ & PSNR$\uparrow$ & SSIM$\uparrow$ & LPIPS$\downarrow$ & PSNR$\uparrow$ & SSIM$\uparrow$ & LPIPS$\downarrow$ & PSNR$\uparrow$ & SSIM$\uparrow$ & LPIPS$\downarrow$ \\
\midrule
\multicolumn{19}{l}{\textit{Full frame}} \\
Def3DGS~\cite{yang2024deformable} (RGB only) & \mo{28.18}\lowseed{1} & \mo{0.916}\lowseed{1} & \mo{0.059}\lowseed{1} & \mo{27.70}\lowseed{1} & \mo{0.931}\lowseed{1} & \mo{0.067}\lowseed{1} & \mo{31.54}\lowseed{1} & \mo{0.960}\lowseed{1} & \mo{0.052}\lowseed{1} & \mo{36.64}\lowseed{1} & \mo{0.938}\lowseed{1} & \mo{0.071}\lowseed{1} & \mo{36.03}\lowseed{1} & \mo{0.946}\lowseed{1} & \mo{0.064}\lowseed{1} & \mo{30.37}\lowseed{1} & \mo{0.905}\lowseed{1} & \mo{0.107}\lowseed{1} \\
4D-GS~\cite{wu2024gaussians4d} (RGB only) & \mo{24.81}\lowseed{1} & \mo{0.880}\lowseed{1} & \mo{0.109}\lowseed{1} & \mo{25.35}\lowseed{1} & \mo{0.906}\lowseed{1} & \mo{0.108}\lowseed{1} & \mo{28.52}\lowseed{1} & \mo{0.940}\lowseed{1} & \mo{0.066}\lowseed{1} & \mo{32.09}\lowseed{1} & \mo{0.902}\lowseed{1} & \mo{0.118}\lowseed{1} & \mo{32.09}\lowseed{1} & \mo{0.914}\lowseed{1} & \mo{0.094}\lowseed{1} & \mo{27.37}\lowseed{1} & \mo{0.870}\lowseed{1} & \mo{0.147}\lowseed{1} \\
Our model, RGB only & \mo{25.14}\lowseed{1} & \mo{0.866}\lowseed{1} & \mo{0.073}\lowseed{1} & \mo{26.96}\lowseed{1} & \mo{0.920}\lowseed{1} & \mo{0.064}\lowseed{1} & \mo{28.56}\lowseed{1} & \mo{0.950}\lowseed{1} & \mo{0.059}\lowseed{1} & \mo{33.07}\lowseed{1} & \mo{0.915}\lowseed{1} & \mo{0.086}\lowseed{1} & \mo{32.81}\lowseed{1} & \mo{0.922}\lowseed{1} & \mo{0.076}\lowseed{1} & \mo{26.87}\lowseed{1} & \mo{0.867}\lowseed{1} & \mo{0.132}\lowseed{1} \\
Event-4DGS~\cite{xu2025eventboosted}, evcorr events & \mo{29.90}\lowseed{1}\nanguard & \mo{0.920}\lowseed{1}\nanguard & \mo{0.071}\lowseed{1}\nanguard & \mo{29.70}\lowseed{1}\nanguard & \mo{0.935}\lowseed{1}\nanguard & \mo{0.070}\lowseed{1}\nanguard & \mo{31.18}\lowseed{1}\nanguard & \mo{0.954}\lowseed{1}\nanguard & \mo{0.062}\lowseed{1}\nanguard & \mo{35.41}\lowseed{1}\nanguard & \mo{0.926}\lowseed{1}\nanguard & \mo{0.086}\lowseed{1}\nanguard & \mo{35.92}\lowseed{1}\nanguard & \mo{0.945}\lowseed{1}\nanguard & \mo{0.076}\lowseed{1}\nanguard & \mo{30.40}\lowseed{1}\nanguard & \mo{0.899}\lowseed{1}\nanguard & \mo{0.149}\lowseed{1}\nanguard \\
E-D3DGS~\cite{xu2025eventboosted}, evcorr events & \mo{29.84}\lowseed{1} & \mo{0.917}\lowseed{1} & \mo{0.075}\lowseed{1} & \mo{30.54}\lowseed{1} & \mo{0.939}\lowseed{1} & \mo{0.065}\lowseed{1} & \mo{31.22}\lowseed{1} & \mo{0.956}\lowseed{1} & \mo{0.064}\lowseed{1} & \mo{34.28}\lowseed{1}\nanguard & \mo{0.920}\lowseed{1}\nanguard & \mo{0.099}\lowseed{1}\nanguard & \mo{36.12}\lowseed{1}\nanguard & \mo{0.946}\lowseed{1}\nanguard & \mo{0.077}\lowseed{1}\nanguard & \mo{30.72}\lowseed{1} & \mo{0.903}\lowseed{1} & \mo{0.144}\lowseed{1} \\
\quad E-D3DGS as released, NaN-collapsed (not used in the main table) & -- & -- & -- & -- & -- & -- & -- & -- & -- & \mo{27.10}\lowseed{1} & \mo{0.833}\lowseed{1} & \mo{0.131}\lowseed{1} & \mo{32.80}\lowseed{1} & \mo{0.933}\lowseed{1} & \mo{0.093}\lowseed{1} & -- & -- & -- \\
EdMCGS~\cite{wang2026edmcgs}, evcorr events & \mo{28.79}\lowseed{1} & \mo{0.904}\lowseed{1} & \mo{0.130}\lowseed{1} & \mo{27.68}\lowseed{1} & \mo{0.917}\lowseed{1} & \mo{0.115}\lowseed{1} & \mo{32.14}\lowseed{1} & \mo{0.960}\lowseed{1} & \mo{0.055}\lowseed{1} & \mo{35.00}\lowseed{1} & \mo{0.926}\lowseed{1} & \mo{0.148}\lowseed{1} & \mo{35.08}\lowseed{1} & \mo{0.936}\lowseed{1} & \mo{0.106}\lowseed{1} & \mo{30.32}\lowseed{1} & \mo{0.900}\lowseed{1} & \mo{0.160}\lowseed{1} \\
ERF-GS~\cite{bai2026erfgs}, evcorr events & \mo{28.02}\lowseed{1} & \mo{0.896}\lowseed{1} & \mo{0.104}\lowseed{1} & \mo{27.98}\lowseed{1} & \mo{0.918}\lowseed{1} & \mo{0.105}\lowseed{1} & \mo{29.80}\lowseed{1} & \mo{0.945}\lowseed{1} & \mo{0.075}\lowseed{1} & \mo{32.94}\lowseed{1} & \mo{0.914}\lowseed{1} & \mo{0.120}\lowseed{1} & \mo{33.07}\lowseed{1} & \mo{0.922}\lowseed{1} & \mo{0.112}\lowseed{1} & \mo{29.29}\lowseed{1} & \mo{0.885}\lowseed{1} & \mo{0.168}\lowseed{1} \\
\textbf{Ours}, evcorr events & \best{\mo{31.47}}\lowseed{1} & \best{\mo{0.930}}\lowseed{1} & \best{\mo{0.047}}\lowseed{1} & \best{\mo{31.62}}\lowseed{1} & \best{\mo{0.944}}\lowseed{1} & \best{\mo{0.052}}\lowseed{1} & \best{\mo{33.82}}\lowseed{1} & \best{\mo{0.961}}\lowseed{1} & \best{\mo{0.045}}\lowseed{1} & \best{\mo{37.91}}\lowseed{1} & \best{\mo{0.945}}\lowseed{1} & \best{\mo{0.066}}\lowseed{1} & \best{\mo{37.55}}\lowseed{1} & \best{\mo{0.954}}\lowseed{1} & \best{\mo{0.060}}\lowseed{1} & \best{\mo{34.25}}\lowseed{1} & \best{\mo{0.933}}\lowseed{1} & \best{\mo{0.079}}\lowseed{1} \\
\quad Ours, one configuration (T + EA on every clip) & \mo{31.32}\lowseed{1} & \mo{0.928}\lowseed{1} & \mo{0.044}\lowseed{1} & \mo{31.31}\lowseed{1} & \mo{0.943}\lowseed{1} & \mo{0.051}\lowseed{1} & \mo{33.61}\lowseed{1} & \mo{0.961}\lowseed{1} & \mo{0.046}\lowseed{1} & \mo{37.96}\lowseed{1} & \mo{0.945}\lowseed{1} & \mo{0.067}\lowseed{1} & \mo{37.63}\lowseed{1} & \mo{0.954}\lowseed{1} & \mo{0.059}\lowseed{1} & \mo{34.29}\lowseed{1} & \mo{0.932}\lowseed{1} & \mo{0.079}\lowseed{1} \\
\quad Ours rerun on the ablation GPU (control) & \mo{31.58}\lowseed{1} & \mo{0.930}\lowseed{1} & \mo{0.047}\lowseed{1} & \mo{31.71}\lowseed{1} & \mo{0.944}\lowseed{1} & \mo{0.052}\lowseed{1} & \mo{33.68}\lowseed{1} & \mo{0.961}\lowseed{1} & \mo{0.045}\lowseed{1} & \mo{37.93}\lowseed{1} & \mo{0.945}\lowseed{1} & \mo{0.066}\lowseed{1} & \mo{37.48}\lowseed{1} & \mo{0.953}\lowseed{1} & \mo{0.060}\lowseed{1} & \mo{34.31}\lowseed{1} & \mo{0.933}\lowseed{1} & \mo{0.079}\lowseed{1} \\
\quad ablation: evcorr events, sensor fixed & \mo{31.36}\lowseed{1} & \mo{0.929}\lowseed{1} & \mo{0.053}\lowseed{1} & \mo{31.33}\lowseed{1} & \mo{0.943}\lowseed{1} & \mo{0.057}\lowseed{1} & \mo{33.65}\lowseed{1} & \mo{0.961}\lowseed{1} & \mo{0.045}\lowseed{1} & \mo{37.91}\lowseed{1} & \mo{0.945}\lowseed{1} & \mo{0.068}\lowseed{1} & \mo{37.40}\lowseed{1} & \mo{0.953}\lowseed{1} & \mo{0.062}\lowseed{1} & \mo{34.08}\lowseed{1} & \mo{0.933}\lowseed{1} & \mo{0.084}\lowseed{1} \\
\quad ablation: raw events, sensor learned & \mo{29.83}\lowseed{1} & \mo{0.920}\lowseed{1} & \mo{0.052}\lowseed{1} & \mo{30.31}\lowseed{1} & \mo{0.939}\lowseed{1} & \mo{0.056}\lowseed{1} & \mo{33.13}\lowseed{1} & \mo{0.960}\lowseed{1} & \mo{0.046}\lowseed{1} & \mo{37.27}\lowseed{1} & \mo{0.942}\lowseed{1} & \mo{0.069}\lowseed{1} & \mo{36.76}\lowseed{1} & \mo{0.949}\lowseed{1} & \mo{0.061}\lowseed{1} & \mo{32.93}\lowseed{1} & \mo{0.924}\lowseed{1} & \mo{0.084}\lowseed{1} \\
\quad ablation: raw events, sensor fixed & \mo{29.44}\lowseed{1} & \mo{0.919}\lowseed{1} & \mo{0.060}\lowseed{1} & \mo{30.02}\lowseed{1} & \mo{0.938}\lowseed{1} & \mo{0.061}\lowseed{1} & \mo{33.16}\lowseed{1} & \mo{0.961}\lowseed{1} & \mo{0.046}\lowseed{1} & \mo{37.30}\lowseed{1} & \mo{0.942}\lowseed{1} & \mo{0.071}\lowseed{1} & \mo{36.45}\lowseed{1} & \mo{0.948}\lowseed{1} & \mo{0.064}\lowseed{1} & \mo{32.84}\lowseed{1} & \mo{0.923}\lowseed{1} & \mo{0.088}\lowseed{1} \\
\midrule
\multicolumn{19}{l}{\textit{Moving object}} \\
Def3DGS~\cite{yang2024deformable} (RGB only) & \mo{22.21}\lowseed{1} & \mo{0.747}\lowseed{1} & \mo{0.082}\lowseed{1} & \mo{19.75}\lowseed{1} & \mo{0.705}\lowseed{1} & \mo{0.169}\lowseed{1} & \mo{20.51}\lowseed{1} & \mo{0.815}\lowseed{1} & \mo{0.107}\lowseed{1} & \mo{33.17}\lowseed{1} & \mo{0.902}\lowseed{1} & \mo{0.074}\lowseed{1} & \mo{29.95}\lowseed{1} & \mo{0.856}\lowseed{1} & \mo{0.054}\lowseed{1} & \mo{25.49}\lowseed{1} & \mo{0.788}\lowseed{1} & \mo{0.106}\lowseed{1} \\
4D-GS~\cite{wu2024gaussians4d} (RGB only) & \mo{18.82}\lowseed{1} & \mo{0.660}\lowseed{1} & \mo{0.138}\lowseed{1} & \mo{17.48}\lowseed{1} & \mo{0.626}\lowseed{1} & \mo{0.227}\lowseed{1} & \mo{18.03}\lowseed{1} & \mo{0.741}\lowseed{1} & \mo{0.131}\lowseed{1} & \mo{29.86}\lowseed{1} & \mo{0.850}\lowseed{1} & \mo{0.129}\lowseed{1} & \mo{24.81}\lowseed{1} & \mo{0.738}\lowseed{1} & \mo{0.095}\lowseed{1} & \mo{22.69}\lowseed{1} & \mo{0.709}\lowseed{1} & \mo{0.169}\lowseed{1} \\
Our model, RGB only & \mo{19.50}\lowseed{1} & \mo{0.611}\lowseed{1} & \mo{0.104}\lowseed{1} & \mo{19.05}\lowseed{1} & \mo{0.654}\lowseed{1} & \mo{0.155}\lowseed{1} & \mo{17.43}\lowseed{1} & \mo{0.706}\lowseed{1} & \mo{0.121}\lowseed{1} & \mo{29.72}\lowseed{1} & \mo{0.850}\lowseed{1} & \mo{0.096}\lowseed{1} & \mo{25.81}\lowseed{1} & \mo{0.746}\lowseed{1} & \mo{0.091}\lowseed{1} & \mo{22.07}\lowseed{1} & \mo{0.674}\lowseed{1} & \mo{0.159}\lowseed{1} \\
Event-4DGS~\cite{xu2025eventboosted}, evcorr events & \mo{24.06}\lowseed{1}\nanguard & \mo{0.764}\lowseed{1}\nanguard & \mo{0.105}\lowseed{1}\nanguard & \mo{21.96}\lowseed{1}\nanguard & \mo{0.738}\lowseed{1}\nanguard & \mo{0.183}\lowseed{1}\nanguard & \mo{20.30}\lowseed{1}\nanguard & \mo{0.776}\lowseed{1}\nanguard & \mo{0.143}\lowseed{1}\nanguard & \mo{32.11}\lowseed{1}\nanguard & \mo{0.875}\lowseed{1}\nanguard & \mo{0.102}\lowseed{1}\nanguard & \mo{29.73}\lowseed{1}\nanguard & \mo{0.857}\lowseed{1}\nanguard & \mo{0.080}\lowseed{1}\nanguard & \mo{25.59}\lowseed{1}\nanguard & \mo{0.771}\lowseed{1}\nanguard & \mo{0.176}\lowseed{1}\nanguard \\
E-D3DGS~\cite{xu2025eventboosted}, evcorr events & \mo{24.02}\lowseed{1} & \mo{0.759}\lowseed{1} & \mo{0.110}\lowseed{1} & \mo{22.91}\lowseed{1} & \mo{0.763}\lowseed{1} & \mo{0.162}\lowseed{1} & \mo{20.26}\lowseed{1} & \mo{0.779}\lowseed{1} & \mo{0.156}\lowseed{1} & \mo{31.28}\lowseed{1}\nanguard & \mo{0.867}\lowseed{1}\nanguard & \mo{0.120}\lowseed{1}\nanguard & \mo{29.91}\lowseed{1}\nanguard & \mo{0.858}\lowseed{1}\nanguard & \mo{0.085}\lowseed{1}\nanguard & \mo{25.86}\lowseed{1} & \mo{0.775}\lowseed{1} & \mo{0.171}\lowseed{1} \\
\quad E-D3DGS as released, NaN-collapsed (not used in the main table) & -- & -- & -- & -- & -- & -- & -- & -- & -- & \mo{26.38}\lowseed{1} & \mo{0.788}\lowseed{1} & \mo{0.158}\lowseed{1} & \mo{25.41}\lowseed{1} & \mo{0.785}\lowseed{1} & \mo{0.125}\lowseed{1} & -- & -- & -- \\
EdMCGS~\cite{wang2026edmcgs}, evcorr events & \mo{23.03}\lowseed{1} & \mo{0.751}\lowseed{1} & \mo{0.175}\lowseed{1} & \mo{19.91}\lowseed{1} & \mo{0.708}\lowseed{1} & \mo{0.224}\lowseed{1} & \mo{21.18}\lowseed{1} & \mo{0.829}\lowseed{1} & \mo{0.103}\lowseed{1} & \mo{31.93}\lowseed{1} & \mo{0.888}\lowseed{1} & \mo{0.162}\lowseed{1} & \mo{28.61}\lowseed{1} & \mo{0.836}\lowseed{1} & \mo{0.110}\lowseed{1} & \mo{25.45}\lowseed{1} & \mo{0.777}\lowseed{1} & \mo{0.183}\lowseed{1} \\
ERF-GS~\cite{bai2026erfgs}, evcorr events & \mo{22.48}\lowseed{1} & \mo{0.740}\lowseed{1} & \mo{0.120}\lowseed{1} & \mo{20.65}\lowseed{1} & \mo{0.719}\lowseed{1} & \mo{0.191}\lowseed{1} & \mo{19.36}\lowseed{1} & \mo{0.771}\lowseed{1} & \mo{0.145}\lowseed{1} & \mo{31.48}\lowseed{1} & \mo{0.880}\lowseed{1} & \mo{0.132}\lowseed{1} & \mo{27.54}\lowseed{1} & \mo{0.815}\lowseed{1} & \mo{0.110}\lowseed{1} & \mo{25.15}\lowseed{1} & \mo{0.758}\lowseed{1} & \mo{0.190}\lowseed{1} \\
\textbf{Ours}, evcorr events & \best{\mo{25.75}}\lowseed{1} & \best{\mo{0.801}}\lowseed{1} & \best{\mo{0.063}}\lowseed{1} & \best{\mo{24.15}}\lowseed{1} & \best{\mo{0.792}}\lowseed{1} & \best{\mo{0.116}}\lowseed{1} & \best{\mo{23.43}}\lowseed{1} & \best{\mo{0.848}}\lowseed{1} & \best{\mo{0.068}}\lowseed{1} & \best{\mo{34.84}}\lowseed{1} & \best{\mo{0.920}}\lowseed{1} & \best{\mo{0.066}}\lowseed{1} & \best{\mo{32.27}}\lowseed{1} & \best{\mo{0.901}}\lowseed{1} & \best{\mo{0.047}}\lowseed{1} & \best{\mo{30.17}}\lowseed{1} & \best{\mo{0.876}}\lowseed{1} & \best{\mo{0.072}}\lowseed{1} \\
\quad Ours, one configuration (T + EA on every clip) & \mo{25.60}\lowseed{1} & \mo{0.797}\lowseed{1} & \mo{0.057}\lowseed{1} & \mo{23.80}\lowseed{1} & \mo{0.783}\lowseed{1} & \mo{0.110}\lowseed{1} & \mo{23.16}\lowseed{1} & \mo{0.844}\lowseed{1} & \mo{0.071}\lowseed{1} & \mo{34.85}\lowseed{1} & \mo{0.920}\lowseed{1} & \mo{0.066}\lowseed{1} & \mo{32.52}\lowseed{1} & \mo{0.902}\lowseed{1} & \mo{0.042}\lowseed{1} & \mo{30.24}\lowseed{1} & \mo{0.874}\lowseed{1} & \mo{0.070}\lowseed{1} \\
\quad Ours rerun on the ablation GPU (control) & \mo{25.88}\lowseed{1} & \mo{0.802}\lowseed{1} & \mo{0.063}\lowseed{1} & \mo{24.26}\lowseed{1} & \mo{0.794}\lowseed{1} & \mo{0.115}\lowseed{1} & \mo{23.25}\lowseed{1} & \mo{0.844}\lowseed{1} & \mo{0.071}\lowseed{1} & \mo{34.85}\lowseed{1} & \mo{0.920}\lowseed{1} & \mo{0.066}\lowseed{1} & \mo{32.22}\lowseed{1} & \mo{0.900}\lowseed{1} & \mo{0.047}\lowseed{1} & \mo{30.22}\lowseed{1} & \mo{0.876}\lowseed{1} & \mo{0.072}\lowseed{1} \\
\quad ablation: evcorr events, sensor fixed & \mo{25.62}\lowseed{1} & \mo{0.799}\lowseed{1} & \mo{0.073}\lowseed{1} & \mo{23.80}\lowseed{1} & \mo{0.787}\lowseed{1} & \mo{0.132}\lowseed{1} & \mo{23.13}\lowseed{1} & \mo{0.845}\lowseed{1} & \mo{0.073}\lowseed{1} & \mo{34.88}\lowseed{1} & \mo{0.920}\lowseed{1} & \mo{0.068}\lowseed{1} & \mo{31.98}\lowseed{1} & \mo{0.897}\lowseed{1} & \mo{0.050}\lowseed{1} & \mo{29.90}\lowseed{1} & \mo{0.875}\lowseed{1} & \mo{0.077}\lowseed{1} \\
\quad ablation: raw events, sensor learned & \mo{23.96}\lowseed{1} & \mo{0.760}\lowseed{1} & \mo{0.074}\lowseed{1} & \mo{22.60}\lowseed{1} & \mo{0.759}\lowseed{1} & \mo{0.131}\lowseed{1} & \mo{22.49}\lowseed{1} & \mo{0.835}\lowseed{1} & \mo{0.075}\lowseed{1} & \mo{33.87}\lowseed{1} & \mo{0.910}\lowseed{1} & \mo{0.069}\lowseed{1} & \mo{31.06}\lowseed{1} & \mo{0.875}\lowseed{1} & \mo{0.051}\lowseed{1} & \mo{28.67}\lowseed{1} & \mo{0.843}\lowseed{1} & \mo{0.079}\lowseed{1} \\
\quad ablation: raw events, sensor fixed & \mo{23.55}\lowseed{1} & \mo{0.756}\lowseed{1} & \mo{0.087}\lowseed{1} & \mo{22.30}\lowseed{1} & \mo{0.754}\lowseed{1} & \mo{0.148}\lowseed{1} & \mo{22.47}\lowseed{1} & \mo{0.841}\lowseed{1} & \mo{0.072}\lowseed{1} & \mo{33.88}\lowseed{1} & \mo{0.910}\lowseed{1} & \mo{0.072}\lowseed{1} & \mo{30.52}\lowseed{1} & \mo{0.868}\lowseed{1} & \mo{0.057}\lowseed{1} & \mo{28.40}\lowseed{1} & \mo{0.839}\lowseed{1} & \mo{0.085}\lowseed{1} \\
\midrule
\multicolumn{19}{l}{\textit{Moving object, mid-gap frames}} \\
Def3DGS~\cite{yang2024deformable} (RGB only) & \mo{21.20}\lowseed{1} & \mo{0.727}\lowseed{1} & \mo{0.090}\lowseed{1} & \mo{19.00}\lowseed{1} & \mo{0.684}\lowseed{1} & \mo{0.182}\lowseed{1} & \mo{19.86}\lowseed{1} & \mo{0.800}\lowseed{1} & \mo{0.117}\lowseed{1} & \mo{33.11}\lowseed{1} & \mo{0.899}\lowseed{1} & \mo{0.075}\lowseed{1} & \mo{29.67}\lowseed{1} & \mo{0.852}\lowseed{1} & \mo{0.054}\lowseed{1} & \mo{24.65}\lowseed{1} & \mo{0.773}\lowseed{1} & \mo{0.116}\lowseed{1} \\
4D-GS~\cite{wu2024gaussians4d} (RGB only) & \mo{18.72}\lowseed{1} & \mo{0.663}\lowseed{1} & \mo{0.134}\lowseed{1} & \mo{17.04}\lowseed{1} & \mo{0.613}\lowseed{1} & \mo{0.238}\lowseed{1} & \mo{17.33}\lowseed{1} & \mo{0.728}\lowseed{1} & \mo{0.147}\lowseed{1} & \mo{29.49}\lowseed{1} & \mo{0.844}\lowseed{1} & \mo{0.131}\lowseed{1} & \mo{24.07}\lowseed{1} & \mo{0.717}\lowseed{1} & \mo{0.097}\lowseed{1} & \mo{21.45}\lowseed{1} & \mo{0.685}\lowseed{1} & \mo{0.183}\lowseed{1} \\
Our model, RGB only & \mo{20.71}\lowseed{1} & \mo{0.657}\lowseed{1} & \mo{0.082}\lowseed{1} & \mo{18.50}\lowseed{1} & \mo{0.638}\lowseed{1} & \mo{0.172}\lowseed{1} & \mo{17.12}\lowseed{1} & \mo{0.695}\lowseed{1} & \mo{0.132}\lowseed{1} & \mo{28.95}\lowseed{1} & \mo{0.836}\lowseed{1} & \mo{0.104}\lowseed{1} & \mo{26.34}\lowseed{1} & \mo{0.758}\lowseed{1} & \mo{0.090}\lowseed{1} & \mo{22.07}\lowseed{1} & \mo{0.679}\lowseed{1} & \mo{0.166}\lowseed{1} \\
Event-4DGS~\cite{xu2025eventboosted}, evcorr events & \mo{24.24}\lowseed{1}\nanguard & \mo{0.764}\lowseed{1}\nanguard & \mo{0.104}\lowseed{1}\nanguard & \mo{21.81}\lowseed{1}\nanguard & \mo{0.734}\lowseed{1}\nanguard & \mo{0.187}\lowseed{1}\nanguard & \mo{20.13}\lowseed{1}\nanguard & \mo{0.772}\lowseed{1}\nanguard & \mo{0.146}\lowseed{1}\nanguard & \mo{31.99}\lowseed{1}\nanguard & \mo{0.873}\lowseed{1}\nanguard & \mo{0.103}\lowseed{1}\nanguard & \mo{29.55}\lowseed{1}\nanguard & \mo{0.854}\lowseed{1}\nanguard & \mo{0.081}\lowseed{1}\nanguard & \mo{25.16}\lowseed{1}\nanguard & \mo{0.763}\lowseed{1}\nanguard & \mo{0.181}\lowseed{1}\nanguard \\
E-D3DGS~\cite{xu2025eventboosted}, evcorr events & \mo{24.19}\lowseed{1} & \mo{0.759}\lowseed{1} & \mo{0.107}\lowseed{1} & \mo{22.76}\lowseed{1} & \mo{0.757}\lowseed{1} & \mo{0.168}\lowseed{1} & \mo{20.02}\lowseed{1} & \mo{0.773}\lowseed{1} & \mo{0.161}\lowseed{1} & \mo{31.20}\lowseed{1}\nanguard & \mo{0.865}\lowseed{1}\nanguard & \mo{0.121}\lowseed{1}\nanguard & \mo{29.71}\lowseed{1}\nanguard & \mo{0.855}\lowseed{1}\nanguard & \mo{0.086}\lowseed{1}\nanguard & \mo{25.42}\lowseed{1} & \mo{0.768}\lowseed{1} & \mo{0.175}\lowseed{1} \\
\quad E-D3DGS as released, NaN-collapsed (not used in the main table) & -- & -- & -- & -- & -- & -- & -- & -- & -- & \mo{26.48}\lowseed{1} & \mo{0.788}\lowseed{1} & \mo{0.157}\lowseed{1} & \mo{25.30}\lowseed{1} & \mo{0.783}\lowseed{1} & \mo{0.125}\lowseed{1} & -- & -- & -- \\
EdMCGS~\cite{wang2026edmcgs}, evcorr events & \mo{22.98}\lowseed{1} & \mo{0.748}\lowseed{1} & \mo{0.175}\lowseed{1} & \mo{19.51}\lowseed{1} & \mo{0.695}\lowseed{1} & \mo{0.229}\lowseed{1} & \mo{20.69}\lowseed{1} & \mo{0.819}\lowseed{1} & \mo{0.108}\lowseed{1} & \mo{31.82}\lowseed{1} & \mo{0.886}\lowseed{1} & \mo{0.164}\lowseed{1} & \mo{28.40}\lowseed{1} & \mo{0.832}\lowseed{1} & \mo{0.111}\lowseed{1} & \mo{24.67}\lowseed{1} & \mo{0.764}\lowseed{1} & \mo{0.190}\lowseed{1} \\
ERF-GS~\cite{bai2026erfgs}, evcorr events & \mo{22.81}\lowseed{1} & \mo{0.745}\lowseed{1} & \mo{0.113}\lowseed{1} & \mo{20.44}\lowseed{1} & \mo{0.715}\lowseed{1} & \mo{0.197}\lowseed{1} & \mo{18.96}\lowseed{1} & \mo{0.760}\lowseed{1} & \mo{0.153}\lowseed{1} & \mo{31.13}\lowseed{1} & \mo{0.874}\lowseed{1} & \mo{0.135}\lowseed{1} & \mo{27.21}\lowseed{1} & \mo{0.811}\lowseed{1} & \mo{0.111}\lowseed{1} & \mo{24.73}\lowseed{1} & \mo{0.750}\lowseed{1} & \mo{0.196}\lowseed{1} \\
\textbf{Ours}, evcorr events & \best{\mo{25.14}}\lowseed{1} & \best{\mo{0.788}}\lowseed{1} & \best{\mo{0.069}}\lowseed{1} & \best{\mo{23.41}}\lowseed{1} & \best{\mo{0.776}}\lowseed{1} & \best{\mo{0.128}}\lowseed{1} & \best{\mo{22.96}}\lowseed{1} & \best{\mo{0.839}}\lowseed{1} & \best{\mo{0.075}}\lowseed{1} & \best{\mo{34.86}}\lowseed{1} & \best{\mo{0.919}}\lowseed{1} & \best{\mo{0.066}}\lowseed{1} & \best{\mo{32.00}}\lowseed{1} & \best{\mo{0.900}}\lowseed{1} & \best{\mo{0.047}}\lowseed{1} & \best{\mo{29.71}}\lowseed{1} & \best{\mo{0.868}}\lowseed{1} & \best{\mo{0.077}}\lowseed{1} \\
\quad Ours, one configuration (T + EA on every clip) & \mo{25.00}\lowseed{1} & \mo{0.784}\lowseed{1} & \mo{0.064}\lowseed{1} & \mo{23.07}\lowseed{1} & \mo{0.765}\lowseed{1} & \mo{0.124}\lowseed{1} & \mo{22.79}\lowseed{1} & \mo{0.836}\lowseed{1} & \mo{0.077}\lowseed{1} & \mo{34.88}\lowseed{1} & \mo{0.919}\lowseed{1} & \mo{0.066}\lowseed{1} & \mo{32.21}\lowseed{1} & \mo{0.900}\lowseed{1} & \mo{0.043}\lowseed{1} & \mo{29.72}\lowseed{1} & \mo{0.865}\lowseed{1} & \mo{0.075}\lowseed{1} \\
\quad Ours rerun on the ablation GPU (control) & \mo{25.32}\lowseed{1} & \mo{0.790}\lowseed{1} & \mo{0.070}\lowseed{1} & \mo{23.48}\lowseed{1} & \mo{0.778}\lowseed{1} & \mo{0.126}\lowseed{1} & \mo{22.77}\lowseed{1} & \mo{0.836}\lowseed{1} & \mo{0.077}\lowseed{1} & \mo{34.90}\lowseed{1} & \mo{0.919}\lowseed{1} & \mo{0.066}\lowseed{1} & \mo{31.92}\lowseed{1} & \mo{0.898}\lowseed{1} & \mo{0.047}\lowseed{1} & \mo{29.82}\lowseed{1} & \mo{0.869}\lowseed{1} & \mo{0.076}\lowseed{1} \\
\quad ablation: evcorr events, sensor fixed & \mo{24.97}\lowseed{1} & \mo{0.787}\lowseed{1} & \mo{0.080}\lowseed{1} & \mo{23.07}\lowseed{1} & \mo{0.772}\lowseed{1} & \mo{0.144}\lowseed{1} & \mo{22.73}\lowseed{1} & \mo{0.837}\lowseed{1} & \mo{0.079}\lowseed{1} & \mo{34.93}\lowseed{1} & \mo{0.920}\lowseed{1} & \mo{0.068}\lowseed{1} & \mo{31.69}\lowseed{1} & \mo{0.894}\lowseed{1} & \mo{0.051}\lowseed{1} & \mo{29.46}\lowseed{1} & \mo{0.869}\lowseed{1} & \mo{0.082}\lowseed{1} \\
\quad ablation: raw events, sensor learned & \mo{23.38}\lowseed{1} & \mo{0.747}\lowseed{1} & \mo{0.080}\lowseed{1} & \mo{21.89}\lowseed{1} & \mo{0.741}\lowseed{1} & \mo{0.144}\lowseed{1} & \mo{22.00}\lowseed{1} & \mo{0.825}\lowseed{1} & \mo{0.082}\lowseed{1} & \mo{33.87}\lowseed{1} & \mo{0.909}\lowseed{1} & \mo{0.070}\lowseed{1} & \mo{30.74}\lowseed{1} & \mo{0.873}\lowseed{1} & \mo{0.052}\lowseed{1} & \mo{28.25}\lowseed{1} & \mo{0.836}\lowseed{1} & \mo{0.084}\lowseed{1} \\
\quad ablation: raw events, sensor fixed & \mo{23.02}\lowseed{1} & \mo{0.744}\lowseed{1} & \mo{0.093}\lowseed{1} & \mo{21.62}\lowseed{1} & \mo{0.737}\lowseed{1} & \mo{0.159}\lowseed{1} & \mo{22.10}\lowseed{1} & \mo{0.833}\lowseed{1} & \mo{0.077}\lowseed{1} & \mo{33.88}\lowseed{1} & \mo{0.909}\lowseed{1} & \mo{0.073}\lowseed{1} & \mo{30.29}\lowseed{1} & \mo{0.866}\lowseed{1} & \mo{0.057}\lowseed{1} & \mo{28.06}\lowseed{1} & \mo{0.832}\lowseed{1} & \mo{0.090}\lowseed{1} \\
\bottomrule
\end{tabular}%
}

\end{table*}

\IfFileExists{tables/new_macros.tex}{
\valdef{nw@rgb@cells}{12}
\valdef{nw@rgb@cd@cells}{8}
\valdef{nw@rgb@cd@all6}{8}
\valdef{nw@rgb@b@cells}{4}
\valdef{nw@rgb@b@all6}{2}
\valdef{nw@rgb@nonseed0}{Sunflower at 1.25\,fps: seed 1}
\valdef{nw@rgb@rgbbetter@ssim@n}{0}
\valdef{nw@rgb@rgbbetter@ssim@where}{none}
\valdef{nw@rgb@rgbbetter@lpips@n}{2}
\valdef{nw@rgb@rgbbetter@lpips@where}{Excavator 5\,fps, Jeep 5\,fps}
\valdef{nw@rgb@rgbbetter@mask_ssim@n}{0}
\valdef{nw@rgb@rgbbetter@mask_ssim@where}{none}
\valdef{nw@rgb@rgbbetter@mask_lpips@n}{2}
\valdef{nw@rgb@rgbbetter@mask_lpips@where}{Excavator 5\,fps, Jeep 5\,fps}
\valdef{nw@rgb@rgbbetter@psnr@n}{0}
\valdef{nw@rgb@rgbbetter@psnr@where}{none}
\valdef{nw@rgb@rgbbetter@mask_psnr@n}{0}
\valdef{nw@rgb@rgbbetter@mask_psnr@where}{none}
\valdef{nw@ab@bird_C@NOCMAX@ssim@e}{$-$0.000}
\valdef{nw@ab@bird_C@NOCMAX@ssim@ver}{none}
\valdef{nw@ab@bird_C@NOCMAX@lpips@e}{+0.000}
\valdef{nw@ab@bird_C@NOCMAX@lpips@ver}{none}
\valdef{nw@ab@bird_C@NOCMAX@mask_ssim@e}{+0.001}
\valdef{nw@ab@bird_C@NOCMAX@mask_ssim@ver}{none}
\valdef{nw@ab@bird_C@NOCMAX@mask_lpips@e}{$-$0.001}
\valdef{nw@ab@bird_C@NOCMAX@mask_lpips@ver}{none}
\valdef{nw@ab@bird_C@NOCMAX@psnr@e}{+0.08}
\valdef{nw@ab@bird_C@NOCMAX@psnr@ver}{none}
\valdef{nw@ab@bird_C@NOCMAX@mask_psnr@e}{+0.10}
\valdef{nw@ab@bird_C@NOCMAX@mask_psnr@ver}{none}
\valdef{nw@ab@bird_C@NOCMAX@mid@e}{+0.03}
\valdef{nw@ab@bird_C@NOCMAX@mid@ver}{none}
\valdef{nw@ab@bird_C@NOCMAX@cham@e}{+0.007}
\valdef{nw@ab@bird_C@NOCMAX@cham@ver}{none}
\valdef{nw@ab@bird_C@NOANCHOR@ssim@e}{$-$0.003}
\valdef{nw@ab@bird_C@NOANCHOR@ssim@ver}{CLEAR}
\valdef{nw@ab@bird_C@NOANCHOR@lpips@e}{+0.013}
\valdef{nw@ab@bird_C@NOANCHOR@lpips@ver}{CLEAR}
\valdef{nw@ab@bird_C@NOANCHOR@mask_ssim@e}{$-$0.009}
\valdef{nw@ab@bird_C@NOANCHOR@mask_ssim@ver}{CLEAR}
\valdef{nw@ab@bird_C@NOANCHOR@mask_lpips@e}{+0.025}
\valdef{nw@ab@bird_C@NOANCHOR@mask_lpips@ver}{CLEAR}
\valdef{nw@ab@bird_C@NOANCHOR@psnr@e}{$-$1.42}
\valdef{nw@ab@bird_C@NOANCHOR@psnr@ver}{CLEAR}
\valdef{nw@ab@bird_C@NOANCHOR@mask_psnr@e}{$-$1.33}
\valdef{nw@ab@bird_C@NOANCHOR@mask_psnr@ver}{CLEAR}
\valdef{nw@ab@bird_C@NOANCHOR@mid@e}{$-$1.52}
\valdef{nw@ab@bird_C@NOANCHOR@mid@ver}{CLEAR}
\valdef{nw@ab@bird_C@NOANCHOR@cham@e}{+0.038}
\valdef{nw@ab@bird_C@NOANCHOR@cham@ver}{CLEAR}
\valdef{nw@ab@excavator_C@NOCMAX@ssim@e}{+0.001}
\valdef{nw@ab@excavator_C@NOCMAX@ssim@ver}{none}
\valdef{nw@ab@excavator_C@NOCMAX@lpips@e}{$-$0.002}
\valdef{nw@ab@excavator_C@NOCMAX@lpips@ver}{none}
\valdef{nw@ab@excavator_C@NOCMAX@mask_ssim@e}{+0.003}
\valdef{nw@ab@excavator_C@NOCMAX@mask_ssim@ver}{none}
\valdef{nw@ab@excavator_C@NOCMAX@mask_lpips@e}{$-$0.001}
\valdef{nw@ab@excavator_C@NOCMAX@mask_lpips@ver}{none}
\valdef{nw@ab@excavator_C@NOCMAX@psnr@e}{+0.16}
\valdef{nw@ab@excavator_C@NOCMAX@psnr@ver}{none}
\valdef{nw@ab@excavator_C@NOCMAX@mask_psnr@e}{+0.14}
\valdef{nw@ab@excavator_C@NOCMAX@mask_psnr@ver}{none}
\valdef{nw@ab@excavator_C@NOCMAX@mid@e}{+0.19}
\valdef{nw@ab@excavator_C@NOCMAX@mid@ver}{none}
\valdef{nw@ab@excavator_C@NOCMAX@cham@e}{+0.001}
\valdef{nw@ab@excavator_C@NOCMAX@cham@ver}{none}
\valdef{nw@ab@excavator_C@NOANCHOR@ssim@e}{$-$0.005}
\valdef{nw@ab@excavator_C@NOANCHOR@ssim@ver}{CLEAR}
\valdef{nw@ab@excavator_C@NOANCHOR@lpips@e}{+0.016}
\valdef{nw@ab@excavator_C@NOANCHOR@lpips@ver}{CLEAR}
\valdef{nw@ab@excavator_C@NOANCHOR@mask_ssim@e}{$-$0.013}
\valdef{nw@ab@excavator_C@NOANCHOR@mask_ssim@ver}{CLEAR}
\valdef{nw@ab@excavator_C@NOANCHOR@mask_lpips@e}{+0.020}
\valdef{nw@ab@excavator_C@NOANCHOR@mask_lpips@ver}{CLEAR}
\valdef{nw@ab@excavator_C@NOANCHOR@psnr@e}{$-$1.78}
\valdef{nw@ab@excavator_C@NOANCHOR@psnr@ver}{CLEAR}
\valdef{nw@ab@excavator_C@NOANCHOR@mask_psnr@e}{$-$1.43}
\valdef{nw@ab@excavator_C@NOANCHOR@mask_psnr@ver}{CLEAR}
\valdef{nw@ab@excavator_C@NOANCHOR@mid@e}{$-$1.55}
\valdef{nw@ab@excavator_C@NOANCHOR@mid@ver}{CLEAR}
\valdef{nw@ab@excavator_C@NOANCHOR@cham@e}{+0.062}
\valdef{nw@ab@excavator_C@NOANCHOR@cham@ver}{CLEAR}
\valdef{nw@ab@nocmax@clear}{0}
\valdef{nw@ab@noanchor@clear}{16}
\valdef{nw@rig@pre@psnr@min}{0.6}
\valdef{nw@rig@pre@psnr@max}{1.7}
\valdef{nw@rig@pre@mpsnr@min}{0.8}
\valdef{nw@rig@pre@mpsnr@max}{1.9}
\valdef{nw@rig@pre@n}{6}
\valdef{nw@rig@clips}{6}
\valdef{nw@rig@sf@lpips_worse}{6}
\valdef{nw@rig@sf@mlpips_worse}{6}
\valdef{nw@rig@raw@lpips_sl_better}{5}
\valdef{nw@rig@raw@mlpips_sl_better}{5}
\valdef{nw@rig@raw@psnr_sl_better}{4}
\valdef{nw@rig@raw@exc}{Drop toys}
\valdef{nw@rig@raw@exc@maxabs}{0.003}
\valdef{nw@rig@sf@ssim@maxabs}{0.007}
\valdef{nw@rig@pre@ssim@min}{0.001}
\valdef{nw@rig@pre@ssim@max}{0.010}
\valdef{nw@rig@pre@mssim@min}{0.010}
\valdef{nw@rig@pre@mssim@max}{0.042}
}{}%
The three ablation rows of \cref{tab:rig_all} switch off, on every paper clip, the learned sensor, the event
pre-correction, or both. Each is read against the control. Without pre-correction, SSIM, LPIPS and their
object versions are worse on all \val{nw@rig@clips} clips (object SSIM by
\val{nw@rig@pre@mssim@min}--\val{nw@rig@pre@mssim@max}), PSNR by \val{nw@rig@pre@psnr@min}--\val{nw@rig@pre@psnr@max}\,dB
and object PSNR by \val{nw@rig@pre@mpsnr@min}--\val{nw@rig@pre@mpsnr@max}\,dB. With
pre-corrected events, fixing the sensor raises LPIPS and object LPIPS on all \val{nw@rig@clips} clips and changes SSIM and
object SSIM by at most \val{nw@rig@sf@ssim@maxabs}. On raw events, the learned sensor also gives the lower LPIPS and object
LPIPS on \val{nw@rig@raw@lpips_sl_better} of \val{nw@rig@clips} clips; on \val{nw@rig@raw@exc} the fixed sensor is lower,
by at most \val{nw@rig@raw@exc@maxabs}.

\IfFileExists{sections/review/proof_registration.tex}{
\paragraph{Shared event registration.}
The registration (Event pre-correction, above) is estimated once per clip from an RGB-only model trained on the
training frames alone, without events, and the corrected events are given to every event method, like the camera
calibration. Trained on the \emph{uncorrected} events
(\cref{tab:rig_all}, ``raw events, sensor learned''), \method has lower full-frame LPIPS than every baseline on
all six clips, equal or higher SSIM on all six and higher PSNR on four, while every event baseline receives the
corrected events. The pre-correction then adds the gains given above. The corrected events will be released with
the dataset.
}{}

\section{Contribution of event supervision}
\label{sec:supp_noevents}
To isolate the contribution of asynchronous events, we compare Legato-GS with
RGB-only reconstruction under both the standard benchmark setting and matched
controls that retain the applicable scene representation and training settings
while removing event-dependent supervision. The main reconstruction tables
(\cref{tab:main,tab:fps}) report RGB-only baselines; the matched controls
in \cref{tab:rgbmatched} directly measure the effect of event observations
within the Legato-GS framework.

The frame-rate analysis examines how this contribution changes as the interval
between RGB observations increases. We report the relevant comparison and
motion measurements separately, since improving appearance at a held-out
instant does not, by itself, establish accurate intermediate trajectories.

\IfFileExists{sections/review/proof_sparse.tex}{
\paragraph{Event gain against RGB frame rate.}
\Cref{fig:sparse_gain} plots, for each scene, the gain of \method over its matched RGB-only control
(\cref{tab:rgbmatched}): the same run with every event term removed, on the same GPU type. Averaged over the four
scenes, the SSIM gain grows from 0.005 at 5\,fps to 0.015 at 2.5\,fps and 0.041 at 1.25\,fps, the LPIPS reduction
from 0.001 to 0.017 and 0.068, the PSNR gain from 1.66 to 3.63 and 6.38\,dB, and the object PSNR gain from 2.46 to
4.33 and 5.80\,dB. From 5 to 2.5\,fps both the SSIM and the PSNR gain grow on every scene, and at 2.5 and 1.25\,fps
\method is better than its control on all six metrics in all eight cells. When frames are far apart, the events are
the only observations of the interval between them.

\begin{figure}[t]
  \centering
  \includegraphics[width=\linewidth]{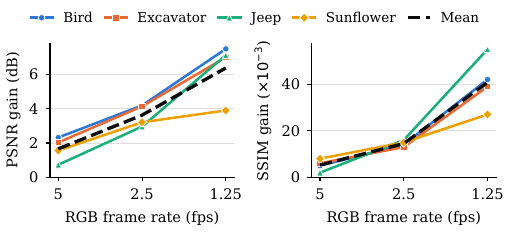}
  \caption{\textbf{Event gain against RGB frame rate.} Gain of \method over its matched RGB-only control
  (\cref{tab:rgbmatched}; same configuration, code and GPU type, event terms removed), strict protocol, all test
  frames. Dashed: mean over the four scenes.}
  \label{fig:sparse_gain}
\end{figure}
}{}


\IfFileExists{tables/motion_macros.tex}{}{}
\section{Motion accuracy on held-out frames}
\label{sec:supp_motion}

PSNR, SSIM and LPIPS score each held-out frame on its own and do not isolate motion. We therefore compare the motion
between consecutive held-out renders with the motion between the corresponding real frames. The baselines and rig
results use the reconstruction checkpoints of \cref{tab:main,tab:rig}. The single-pair \method row in
\cref{tab:motion_mono} uses separately evaluated checkpoints with event-integrated supervision. All checkpoints are
re-rendered on held-out frames and checked against their recorded image metrics. The evaluation uses the same masks
and splits as the reconstruction comparisons.

\paragraph{Protocol.}
Pairs are consecutive held-out frames inside one RGB gap, i.e.\ between two training frames: seven per gap on the
single-pair scenes (50\,ms apart, training frames 400\,ms apart) and three per camera on the rig (100\,ms apart).
\emph{Flow:} OpenCV DIS optical flow (preset \texttt{medium}) on grey images, computed between the two renders and
between the two real frames. The endpoint error (EPE) is averaged over the evaluation mask of the object metrics (the
frozen mask dilated by 15\,px). Since DIS on real frames is itself an estimate, the EPE measures agreement with the
real-frame flow, not error against ground-truth motion; Farneback flow serves as a second estimator.
\emph{Tracks:} up to 400 Shi--Tomasi corners are seeded on the real frame at the first held-out frame of each gap
inside the object mask. Pyramidal Lucas--Kanade ($21{\times}21$ window, 3 levels) tracks them through the real frames,
discarding tracks that fail a 1\,px forward--backward check, and from the same seeds through the renders, where a lost
track stays at its last position and still counts. Drift is the distance between the two positions; we report its
median at the mid-gap frame (the mid-gap frame of \cref{tab:main_midgap}) and at the last held-out frame of the gap.
EPE is reported on pairs that contain the mid-gap frame. The static reference predicts no motion: its EPE is the mean
real-frame flow magnitude and its drift is the motion of the tracks themselves. All parameters were fixed before any
result was read.

\paragraph{Results.}
On the single-pair scenes (\cref{tab:motion_mono}), \method achieves the lowest mean object EPE among the
methods shown at 3.06\,px, compared with 3.98\,px for Event-4DGS. Its EPE is lowest on all four scenes.
On Sunflower, \method scores 2.30\,px and 4D-GS scores 2.33\,px. Mean mid-gap and end-of-gap track drift are
2.16 and 2.48\,px, compared with 4.16 and 4.74\,px for the best baseline at each position. The Excavator result
comes from one completed run, while the other three scene results use two runs. The four-scene means therefore
include one single-run result.

On the rig (\cref{tab:motion_rig}), \method has the lowest EPE and track drift on all six sequences at the
precision shown. Mean EPE is 3.02\,px, compared with 3.49\,px for E-D3DGS. Mean mid-gap and end-of-gap drift are
1.09 and 1.24\,px, compared with 1.90 and 2.34\,px for the best baseline at each position.
The RGB-only row of the single-pair scenes is the RGB-only model of \cref{tab:main}, configured separately, so it
is not a matched ablation of the final model (matched RGB-only controls: \cref{tab:rgbmatched}). On the rig, the RGB-only model shares the final
configuration and drifts \val{motion@rig@ratio_rgb_mid}$\times$ more at the mid-gap frame than the model trained with
events (mean of the six sequences).

We do not use full-frame EPE: the static background dominates it, and the static reference
(\val{motion@mono@zero@full}\,px) scores below every method on the single-pair scenes. On the rig, the real frames
themselves show apparent flow in the static background, from the changing light on Plant, coloured light and from
sensor noise on flat regions of Drop toys, so a render without motion scores best there.

\paragraph{Supplementary videos.}
The five accompanying videos show short clips from the sequences used for reconstruction. Three show the multiview
rig scenes with a windy plant, fast fan blades and slow fan blades. They present the input RGB, events and
reconstructions from all four cameras, with labels indicating the times and test frames. The remaining videos show the
single-pair Sunflower and Jeep scenes. These clips allow readers to inspect the appearance and motion alongside the
quantitative results in this supplement.

\begin{table*}[t]
  \centering
  \caption{\textbf{Motion on held-out frames, single-pair scenes at 2.5\,fps.} EPE: endpoint error (px) between DIS flow
  of consecutive renders and of the real frames, inside the evaluation mask, on pairs containing the mid-gap frame. Mid,
  End: median KLT drift (px) from the real-frame tracks at the mid-gap and the last held-out frame of the gap. Lost: tracks
  lost in the renders at the mid-gap frame. All values measure agreement with real-frame flow and tracks, not
  ground-truth motion. Mean\,$\pm$\,standard deviation over runs where shown. The static reference
  predicts no motion and is not ranked. The \method row uses separately evaluated checkpoints with event-integrated
  supervision. Excavator has one completed run, and the four-scene mean includes that single-run result.
  Red, orange and yellow indicate the first, second and third distinct values in each column. Ties share a colour. Dashes in the ERF-GS row indicate runs that diverged to NaN.}
  \label{tab:motion_mono}
  \small
  \resizebox{\linewidth}{!}{%
\begin{tabular}{l|ccc|ccc|ccc|ccc|cccc}
\toprule
 & \multicolumn{3}{c|}{Bird} & \multicolumn{3}{c|}{Excavator} & \multicolumn{3}{c|}{Jeep} & \multicolumn{3}{c|}{Sunflower} & \multicolumn{4}{c}{Mean of four scenes} \\
Method & EPE$\downarrow$ & Mid$\downarrow$ & End$\downarrow$ & EPE$\downarrow$ & Mid$\downarrow$ & End$\downarrow$ & EPE$\downarrow$ & Mid$\downarrow$ & End$\downarrow$ & EPE$\downarrow$ & Mid$\downarrow$ & End$\downarrow$ & EPE$\downarrow$ & Mid$\downarrow$ & End$\downarrow$ & Lost\,\%$\downarrow$ \\
\midrule
Def3DGS~\cite{yang2024deformable} (RGB only) & \mo{15.06}\lowseed{1} & \mo{14.06}\lowseed{1} & \mo{23.44}\lowseed{1} & \mo{14.70}\lowseed{1} & \mo{8.71}\lowseed{1} & \mo{23.73}\lowseed{1} & \mo{12.75}\lowseed{1} & \mo{1.85}\lowseed{1} & \mo{6.70}\lowseed{1} & \mo{9.21}\lowseed{1} & \mo{17.16}\lowseed{1} & \mo{34.61}\lowseed{1} & \mo{12.93}\lowseed{1} & \mo{10.44}\lowseed{1} & \mo{22.12}\lowseed{1} & \mo{14.9}\lowseed{1} \\
4D-GS~\cite{wu2024gaussians4d} (RGB only) & \mo{8.61}\lowseed{1} & \mo{9.43}\lowseed{1} & \mo{13.76}\lowseed{1} & \mo{3.47}\lowseed{1} & \cellcolor{orange!30}\mo{0.56}\lowseed{1} & \cellcolor{orange!30}\mo{0.77}\lowseed{1} & \mo{1.64}\lowseed{1} & \mo{0.93}\lowseed{1} & \mo{1.28}\lowseed{1} & \cellcolor{orange!30}\mo{2.33}\lowseed{1} & \mo{8.02}\lowseed{1} & \cellcolor{orange!30}\mo{3.15}\lowseed{1} & \cellcolor{yellow!45}\mo{4.01}\lowseed{1} & \cellcolor{yellow!45}\mo{4.74}\lowseed{1} & \cellcolor{orange!30}\mo{4.74}\lowseed{1} & \cellcolor{yellow!45}\mo{2.8}\lowseed{1} \\
Our model, RGB only & \ms{14.94}{0.35} & \ms{10.34}{0.45} & \ms{15.58}{0.64} & \ms{5.09}{0.47} & \cellcolor{yellow!45}\ms{0.74}{0.11} & \cellcolor{yellow!45}\ms{1.20}{0.16} & \ms{5.57}{2.00} & \cellcolor{yellow!45}\ms{0.83}{0.07} & \ms{1.59}{0.17} & \ms{4.51}{0.63} & \ms{9.58}{0.75} & \cellcolor{yellow!45}\ms{6.23}{1.62} & \mo{7.53} & \mo{5.37} & \mo{6.15} & \mo{5.6} \\
Event-4DGS~\cite{xu2025eventboosted} & \cellcolor{orange!30}\ms{7.46}{0.03} & \cellcolor{orange!30}\ms{7.11}{0.41} & \cellcolor{orange!30}\ms{9.71}{0.36} & \ms{2.81}{0.16} & \ms{1.19}{0.01} & \ms{1.52}{0.03} & \cellcolor{yellow!45}\ms{1.27}{0.00} & \cellcolor{yellow!45}\ms{0.83}{0.05} & \cellcolor{yellow!45}\ms{1.04}{0.10} & \ms{4.35}{0.19} & \cellcolor{orange!30}\ms{7.51}{0.21} & \ms{9.99}{0.13} & \cellcolor{orange!30}\mo{3.98} & \cellcolor{orange!30}\mo{4.16} & \cellcolor{yellow!45}\mo{5.56} & \cellcolor{orange!30}\mo{2.7} \\
E-D3DGS~\cite{xu2025eventboosted} (official) & \ms{9.02}{1.23} & \cellcolor{yellow!45}\ms{8.03}{0.54} & \cellcolor{yellow!45}\ms{12.11}{1.69} & \cellcolor{orange!30}\ms{2.49}{0.22} & \ms{0.95}{0.02} & \ms{1.34}{0.10} & \cellcolor{orange!30}\ms{1.16}{0.01} & \cellcolor{orange!30}\ms{0.80}{0.07} & \cellcolor{orange!30}\ms{0.95}{0.08} & \ms{5.04}{0.47} & \ms{11.81}{0.09} & \ms{20.45}{0.76} & \mo{4.43} & \mo{5.40} & \mo{8.71} & \mo{6.1} \\
EdMCGS~\cite{wang2026edmcgs} & \cellcolor{yellow!45}\ms{8.54}{0.16} & \ms{12.32}{0.12} & \ms{19.56}{0.53} & \ms{3.92}{0.02} & \ms{2.55}{0.39} & \ms{3.61}{0.64} & \ms{2.17}{0.15} & \ms{3.28}{1.01} & \ms{5.32}{1.94} & \cellcolor{yellow!45}\ms{3.56}{0.43} & \cellcolor{yellow!45}\ms{7.94}{0.53} & \ms{7.90}{1.81} & \mo{4.54} & \mo{6.52} & \mo{9.10} & \mo{19.2} \\
ERF-GS~\cite{bai2026erfgs} & -- & -- & -- & \cellcolor{yellow!45}\mo{2.76}\lowseed{1} & \mo{2.12}\lowseed{1} & \mo{2.18}\lowseed{1} & \mo{1.58}\lowseed{1} & \mo{1.73}\lowseed{1} & \mo{2.44}\lowseed{1} & -- & -- & -- & -- & -- & -- & -- \\
\textbf{Ours} & \cellcolor{red!25}\best{\ms{7.03}{0.08}} & \cellcolor{red!25}\best{\ms{4.54}{0.00}} & \cellcolor{red!25}\best{\ms{5.55}{0.09}} & \cellcolor{red!25}\best{\mo{1.95}}\lowseed{1} & \cellcolor{red!25}\best{\mo{0.54}}\lowseed{1} & \cellcolor{red!25}\best{\mo{0.68}}\lowseed{1} & \cellcolor{red!25}\best{\ms{0.96}{0.06}} & \cellcolor{red!25}\best{\ms{0.58}{0.01}} & \cellcolor{red!25}\best{\ms{0.61}{0.01}} & \cellcolor{red!25}\best{\ms{2.30}{0.35}} & \cellcolor{red!25}\best{\ms{2.98}{0.47}} & \cellcolor{red!25}\best{\ms{3.08}{0.59}} & \cellcolor{red!25}\best{\mo{3.06}}\lowseed{1} & \cellcolor{red!25}\best{\mo{2.16}}\lowseed{1} & \cellcolor{red!25}\best{\mo{2.48}}\lowseed{1} & \cellcolor{red!25}\best{\mo{2.4}}\lowseed{1} \\
\midrule
\textit{Static reference (no motion)} & \textit{9.60} & \textit{21.31} & \textit{37.22} & \textit{3.64} & \textit{5.65} & \textit{10.56} & \textit{3.48} & \textit{10.72} & \textit{21.40} & \textit{3.97} & \textit{10.88} & \textit{20.00} & \textit{5.17} & \textit{12.14} & \textit{22.30} & -- \\
\bottomrule
\end{tabular}%
}

\end{table*}

\begin{table*}[t]
  \centering
  \caption{\textbf{Motion on held-out frames, multi-view rig}, all four RGB cameras, the six sequences of
  \cref{tab:rig_all}. Columns as in \cref{tab:motion_mono}; rig gaps hold three held-out frames per camera, so every pair
  contains the mid-gap frame. Mean: equal-weight mean of the six sequences. The
  RGB-only model shares our final configuration. Colours follow the ranking rule of \cref{tab:motion_mono}.
  $^{\ddagger}$Non-finite-step guard active, as in \cref{tab:rig_all}.}
  \label{tab:motion_rig}
  \small
  \resizebox{\linewidth}{!}{%
\begin{tabular}{l|ccc|ccc|ccc|ccc|ccc|ccc|ccc}
\toprule
 & \multicolumn{3}{c|}{Tube roll} & \multicolumn{3}{c|}{Kick-ups} & \multicolumn{3}{c|}{Drop toys} & \multicolumn{3}{c|}{Plant, coloured light} & \multicolumn{3}{c|}{Plant, white light} & \multicolumn{3}{c|}{Fan blades} & \multicolumn{3}{c}{Mean of 6} \\
Method & EPE$\downarrow$ & Mid$\downarrow$ & End$\downarrow$ & EPE$\downarrow$ & Mid$\downarrow$ & End$\downarrow$ & EPE$\downarrow$ & Mid$\downarrow$ & End$\downarrow$ & EPE$\downarrow$ & Mid$\downarrow$ & End$\downarrow$ & EPE$\downarrow$ & Mid$\downarrow$ & End$\downarrow$ & EPE$\downarrow$ & Mid$\downarrow$ & End$\downarrow$ & EPE$\downarrow$ & Mid$\downarrow$ & End$\downarrow$ \\
\midrule
Def3DGS~\cite{yang2024deformable} (RGB only) & \mo{3.65}\lowseed{1} & \mo{2.63}\lowseed{1} & \mo{2.80}\lowseed{1} & \mo{5.18}\lowseed{1} & \mo{3.04}\lowseed{1} & \mo{4.15}\lowseed{1} & \mo{6.54}\lowseed{1} & \mo{2.85}\lowseed{1} & \cellcolor{yellow!45}\mo{2.73}\lowseed{1} & \mo{3.44}\lowseed{1} & \cellcolor{orange!30}\mo{2.27}\lowseed{1} & \mo{2.74}\lowseed{1} & \mo{1.77}\lowseed{1} & \mo{1.65}\lowseed{1} & \mo{2.03}\lowseed{1} & \mo{4.39}\lowseed{1} & \mo{2.47}\lowseed{1} & \cellcolor{orange!30}\mo{2.44}\lowseed{1} & \mo{4.16}\lowseed{1} & \mo{2.49}\lowseed{1} & \mo{2.82}\lowseed{1} \\
4D-GS~\cite{wu2024gaussians4d} (RGB only) & \mo{6.47}\lowseed{1} & \mo{5.81}\lowseed{1} & \mo{7.99}\lowseed{1} & \mo{8.01}\lowseed{1} & \mo{6.31}\lowseed{1} & \mo{10.02}\lowseed{1} & \mo{7.97}\lowseed{1} & \mo{4.36}\lowseed{1} & \mo{5.55}\lowseed{1} & \mo{5.05}\lowseed{1} & \mo{3.69}\lowseed{1} & \mo{4.92}\lowseed{1} & \mo{2.57}\lowseed{1} & \mo{2.87}\lowseed{1} & \mo{3.17}\lowseed{1} & \mo{6.92}\lowseed{1} & \mo{7.43}\lowseed{1} & \mo{7.65}\lowseed{1} & \mo{6.16}\lowseed{1} & \mo{5.08}\lowseed{1} & \mo{6.55}\lowseed{1} \\
Our model, RGB only & \mo{7.26}\lowseed{1} & \mo{8.67}\lowseed{1} & \mo{15.22}\lowseed{1} & \mo{5.63}\lowseed{1} & \mo{3.59}\lowseed{1} & \mo{5.75}\lowseed{1} & \mo{8.74}\lowseed{1} & \mo{5.99}\lowseed{1} & \mo{9.44}\lowseed{1} & \mo{4.71}\lowseed{1} & \mo{3.47}\lowseed{1} & \mo{4.38}\lowseed{1} & \mo{2.90}\lowseed{1} & \mo{3.79}\lowseed{1} & \mo{5.51}\lowseed{1} & \mo{7.13}\lowseed{1} & \mo{6.81}\lowseed{1} & \mo{10.59}\lowseed{1} & \mo{6.06}\lowseed{1} & \mo{5.39}\lowseed{1} & \mo{8.48}\lowseed{1} \\
Event-4DGS~\cite{xu2025eventboosted}\nanguard{} & \cellcolor{yellow!45}\mo{2.62}\lowseed{1} & \cellcolor{yellow!45}\mo{1.50}\lowseed{1} & \cellcolor{yellow!45}\mo{1.89}\lowseed{1} & \cellcolor{yellow!45}\mo{4.24}\lowseed{1} & \cellcolor{yellow!45}\mo{1.56}\lowseed{1} & \cellcolor{yellow!45}\mo{2.28}\lowseed{1} & \cellcolor{yellow!45}\mo{5.87}\lowseed{1} & \cellcolor{yellow!45}\mo{2.43}\lowseed{1} & \mo{3.47}\lowseed{1} & \cellcolor{yellow!45}\mo{3.38}\lowseed{1} & \mo{2.31}\lowseed{1} & \mo{2.78}\lowseed{1} & \cellcolor{yellow!45}\mo{1.67}\lowseed{1} & \cellcolor{orange!30}\mo{1.40}\lowseed{1} & \cellcolor{orange!30}\mo{1.56}\lowseed{1} & \cellcolor{yellow!45}\mo{3.43}\lowseed{1} & \cellcolor{orange!30}\mo{2.19}\lowseed{1} & \cellcolor{yellow!45}\mo{2.66}\lowseed{1} & \cellcolor{yellow!45}\mo{3.53}\lowseed{1} & \cellcolor{orange!30}\mo{1.90}\lowseed{1} & \cellcolor{yellow!45}\mo{2.44}\lowseed{1} \\
E-D3DGS~\cite{xu2025eventboosted} & \cellcolor{orange!30}\mo{2.50}\lowseed{1} & \cellcolor{orange!30}\mo{1.46}\lowseed{1} & \cellcolor{orange!30}\mo{1.88}\lowseed{1} & \cellcolor{orange!30}\mo{3.90}\lowseed{1} & \cellcolor{orange!30}\mo{1.44}\lowseed{1} & \cellcolor{orange!30}\mo{1.86}\lowseed{1} & \mo{6.35}\lowseed{1} & \mo{2.76}\lowseed{1} & \mo{4.26}\lowseed{1} & \cellcolor{orange!30}\mo{3.31}\lowseed{1} & \mo{2.41}\lowseed{1} & \mo{2.81}\lowseed{1} & \cellcolor{orange!30}\mo{1.64}\lowseed{1} & \cellcolor{yellow!45}\mo{1.45}\lowseed{1} & \cellcolor{yellow!45}\mo{1.59}\lowseed{1} & \cellcolor{orange!30}\mo{3.26}\lowseed{1} & \cellcolor{yellow!45}\mo{2.21}\lowseed{1} & \mo{2.69}\lowseed{1} & \cellcolor{orange!30}\mo{3.49}\lowseed{1} & \cellcolor{yellow!45}\mo{1.96}\lowseed{1} & \mo{2.52}\lowseed{1} \\
EdMCGS~\cite{wang2026edmcgs} & \mo{2.89}\lowseed{1} & \mo{1.83}\lowseed{1} & \mo{2.08}\lowseed{1} & \mo{4.72}\lowseed{1} & \mo{1.93}\lowseed{1} & \mo{2.55}\lowseed{1} & \cellcolor{orange!30}\mo{5.73}\lowseed{1} & \cellcolor{orange!30}\mo{2.00}\lowseed{1} & \cellcolor{orange!30}\mo{2.14}\lowseed{1} & \mo{3.76}\lowseed{1} & \cellcolor{orange!30}\mo{2.27}\lowseed{1} & \cellcolor{yellow!45}\mo{2.64}\lowseed{1} & \mo{1.72}\lowseed{1} & \mo{1.59}\lowseed{1} & \mo{1.92}\lowseed{1} & \mo{3.89}\lowseed{1} & \mo{2.50}\lowseed{1} & \mo{2.70}\lowseed{1} & \mo{3.78}\lowseed{1} & \mo{2.02}\lowseed{1} & \cellcolor{orange!30}\mo{2.34}\lowseed{1} \\
ERF-GS~\cite{bai2026erfgs} & \mo{3.61}\lowseed{1} & \mo{2.11}\lowseed{1} & \mo{2.78}\lowseed{1} & \mo{4.74}\lowseed{1} & \mo{1.70}\lowseed{1} & \mo{2.66}\lowseed{1} & \mo{6.90}\lowseed{1} & \mo{3.31}\lowseed{1} & \mo{4.59}\lowseed{1} & \mo{3.77}\lowseed{1} & \cellcolor{yellow!45}\mo{2.30}\lowseed{1} & \cellcolor{orange!30}\mo{2.55}\lowseed{1} & \mo{1.79}\lowseed{1} & \mo{1.62}\lowseed{1} & \mo{1.67}\lowseed{1} & \mo{3.81}\lowseed{1} & \mo{2.45}\lowseed{1} & \mo{3.28}\lowseed{1} & \mo{4.10}\lowseed{1} & \mo{2.25}\lowseed{1} & \mo{2.92}\lowseed{1} \\
\textbf{Ours} & \cellcolor{red!25}\best{\mo{2.49}}\lowseed{1} & \cellcolor{red!25}\best{\mo{1.25}}\lowseed{1} & \cellcolor{red!25}\best{\mo{1.36}}\lowseed{1} & \cellcolor{red!25}\best{\mo{3.85}}\lowseed{1} & \cellcolor{red!25}\best{\mo{0.95}}\lowseed{1} & \cellcolor{red!25}\best{\mo{1.16}}\lowseed{1} & \cellcolor{red!25}\best{\mo{5.50}}\lowseed{1} & \cellcolor{red!25}\best{\mo{1.11}}\lowseed{1} & \cellcolor{red!25}\best{\mo{1.38}}\lowseed{1} & \cellcolor{red!25}\best{\mo{2.94}}\lowseed{1} & \cellcolor{red!25}\best{\mo{1.77}}\lowseed{1} & \cellcolor{red!25}\best{\mo{1.84}}\lowseed{1} & \cellcolor{red!25}\best{\mo{1.09}}\lowseed{1} & \cellcolor{red!25}\best{\mo{0.96}}\lowseed{1} & \cellcolor{red!25}\best{\mo{1.00}}\lowseed{1} & \cellcolor{red!25}\best{\mo{2.13}}\lowseed{1} & \cellcolor{red!25}\best{\mo{0.52}}\lowseed{1} & \cellcolor{red!25}\best{\mo{0.72}}\lowseed{1} & \cellcolor{red!25}\best{\mo{3.02}}\lowseed{1} & \cellcolor{red!25}\best{\mo{1.09}}\lowseed{1} & \cellcolor{red!25}\best{\mo{1.24}}\lowseed{1} \\
\midrule
\textit{Static reference (no motion)} & \textit{4.98} & \textit{5.49} & \textit{9.22} & \textit{5.08} & \textit{2.78} & \textit{5.61} & \textit{5.93} & \textit{3.53} & \textit{5.88} & \textit{3.19} & \textit{2.40} & \textit{2.82} & \textit{1.71} & \textit{1.46} & \textit{1.86} & \textit{4.49} & \textit{2.79} & \textit{4.19} & \textit{4.23} & \textit{3.07} & \textit{4.93} \\
\bottomrule
\end{tabular}%
}

\end{table*}

\begin{figure}[t]
  \centering
  \includegraphics[width=\linewidth]{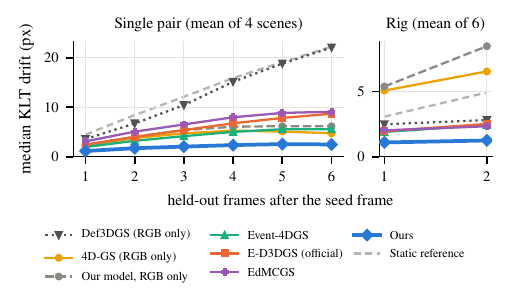}
  \caption{\textbf{Track drift through the RGB gap.} Median KLT drift from the real-frame tracks against the number of
  held-out frames after the seed frame (single pair: 50\,ms per frame, mean of the four scenes; rig: 100\,ms per
  frame, mean of the six sequences). The single-pair curve uses the original reported reconstruction checkpoints,
  which differ from the separately evaluated \method checkpoints in \cref{tab:motion_mono}.}
  \label{fig:motion_drift}
\end{figure}

\paragraph{Interpolation accuracy.}
\Cref{tab:motion_hermite} checks the interpolant of \cref{eq:hermite} against densely rendered brightness. On
\val{motion@herm@sunflower@windows} training windows of 50\,ms per scene, drawn by the training sampler of the final
Sunflower and Bird models, we evaluate the interpolant exactly as in training: knots at $K{+}1$ renders and
Catmull--Rom slopes. We compare it with renders every 1\,ms. Brightness errors are in units of the learned threshold
$C=(C^{+}+C^{-})/2$. Crossing times come from an ideal comparator with threshold $C$ applied to both signals, matching
the $k$-th crossing per pixel and polarity. At the trained $K{=}2$, the RMS error on pixels with events is
\val{motion@herm@sunflower@rms}\,$C$ (Sunflower) and \val{motion@herm@bird@rms}\,$C$ (Bird). The median crossing-time
error is \val{motion@herm@sunflower@dt50} and \val{motion@herm@bird@dt50}\,ms, and the crossing counts differ by
\val{motion@herm@sunflower@count}\% and \val{motion@herm@bird@count}\%. All errors fall steeply as $K$ grows. The
reference is itself sampled at 1\,ms, so the sub-millisecond timings at $K{=}4,8$ are relative to that grid. The test
measures how faithfully the interpolant follows the model's own signal, not agreement with recorded events, which
\cref{tab:horizon} evaluates.

\begin{table}[t]
  \centering
  \caption{\textbf{Hermite interpolant vs.\ dense renders} (Ours, \val{motion@herm@sunflower@windows} training windows of 50\,ms per scene).
  RMS and p95 of the brightness error in units of $C$; $\Delta t_{50}$, $\Delta t_{95}$: median and 95th percentile of
  the crossing-time error (ms); Count: relative mismatch in the number of crossings. $K$: intervals per window ($K{+}1$
  renders); \textbf{bold}: trained setting.}
  \label{tab:motion_hermite}
  \footnotesize
  \resizebox{\linewidth}{!}{%
\begin{tabular}{ll|ccccc|cc}
\toprule
 & & \multicolumn{5}{c|}{Pixels with events} & \multicolumn{2}{c}{All pixels} \\
Scene & $K$ & RMS$/C$ & p95$/C$ & $\Delta t_{50}$ & $\Delta t_{95}$ & Count & RMS$/C$ & $\Delta t_{50}$ \\
\midrule
Sunflower & 1 & 0.272 & 0.618 & 4.40 & 19.7 & 3.9\% & 0.076 & 4.32 \\
 & \textbf{2} & 0.097 & 0.197 & 0.97 & 6.0 & 1.6\% & 0.029 & 0.99 \\
 & 4 & 0.027 & 0.044 & 0.18 & 1.4 & 0.5\% & 0.009 & 0.19 \\
 & 8 & 0.008 & 0.013 & 0.05 & 0.4 & 0.2\% & 0.003 & 0.06 \\
\midrule
Bird & 1 & 0.340 & 0.771 & 6.09 & 21.6 & 10.9\% & 0.107 & 6.11 \\
 & \textbf{2} & 0.134 & 0.293 & 1.62 & 7.3 & 4.4\% & 0.046 & 1.62 \\
 & 4 & 0.043 & 0.084 & 0.29 & 1.9 & 1.6\% & 0.020 & 0.30 \\
 & 8 & 0.018 & 0.025 & 0.07 & 0.6 & 0.6\% & 0.010 & 0.08 \\
\bottomrule
\end{tabular}%
}

\end{table}

\section{Extended analysis and qualitative results}
\label{sec:supp_further_results}

We provide additional controlled comparisons of per-event supervision,
visualisations of reconstruction quality, and computational measurements.
The quantitative comparisons use the established evaluation protocols.
Matched RGB-only controls measure the contribution of event-supervised training,
including the components that depend on events. Comparisons with count-integral
alternatives test the event-level supervision package, while gradient-route
ablations examine how event supervision updates the scene. Individual-component
ablations isolate a term while retaining the remaining objective. Each comparison
is interpreted against its own specified control. Qualitative examples are
selected using the stated rules and illustrate particular outcomes rather than
estimating average performance.

\subsection{Individual event timing versus count supervision}
\IfFileExists{sections/review/proof_perevent.tex}{
\paragraph{Where the per-event terms act.}
The per-event terms of \cref{sec:likelihood} and $\Lquiet$ model each event and the silence between events instead of
only the event count over a frame gap. \Cref{tab:pe_where} compares, on the four single-pair scenes, the
configuration of the \method row of \cref{tab:main_scenes} with the same configuration trained with count integrals
and CMax only (per-event terms and $\Lquiet$ off), by image region and by test-frame position. Both were trained
twice, with the same initialisation, code and GPU type.
Events fire where the brightness changes, and on these scenes they concentrate on the moving object. On Bird,
Excavator and Jeep it covers on average 10\,\%, 23\,\% and 5\,\% of a test frame (the dilated mask of the object
metrics) but carries 36\,\%, 65\,\% and 26\,\% of the training events (each matched to the mask of the nearest
frame), 2.7--5.0 times its share of the pixels. Full-frame metrics are dominated by the static background, which the
RGB frames already constrain. The per-event terms accordingly act on the moving object: on
Bird, Excavator and Jeep, object SSIM rises by 0.008--0.018 against at most 0.003 over the full frame, and object PSNR
by 0.28, 0.38 and 0.57\,dB against 0.02, 0.22 and 0.32\,dB. On Bird and Jeep the object LPIPS gain is larger at the
mid-gap frames, farthest from both RGB anchors: object LPIPS falls by 0.0088 and 0.0080 there (0.0028 and 0.0045
over all test frames), and on Jeep object SSIM rises by 0.025 and object PSNR by 0.79\,dB (0.018 and 0.57\,dB over all
test frames). In the one-switch ablation on Bird (\cref{tab:ab_matched}), removing the first-event term $\Lfirst$
lowers object SSIM by 0.0170 and full-frame PSNR by 0.30\,dB. The comparison with count-integral alternatives is
reported in \cref{tab:binned}. With the per-event
terms the withheld events are also predicted more closely: Chamfer is lower on all four scenes (by 0.032, 0.038,
0.034 and 0.003 on Bird, Excavator, Jeep and Sunflower), and on Bird, Excavator and Jeep the reduction grows from the
windows 50--100\,ms from an RGB frame to those 150--200\,ms away (0.028 to 0.038, 0.034 to 0.044 and 0.026 to
0.047). Without the per-event terms, withheld-event prediction falls to the level of E-D3DGS on Excavator and Jeep
(Chamfer 0.369 and 0.273, against 0.363 and 0.272 in \cref{tab:heldout_full}), and on Bird the per-event terms
account for about half of \method's lead.
Sign agreement rises on all four scenes; Sunflower, where events are least concentrated on the moving object
(1.7 times its share of the pixels), shows the smallest changes.

\begin{table*}[t]
  \centering
  \caption{\textbf{What the per-event terms add} (2.5\,fps, strict protocol, reported configuration, mean of two runs
  per arm, same initialisation, code and GPU type): the configuration with the per-event terms and $\Lquiet$ minus the
  same configuration with count integrals and contrast maximisation only. Positive SSIM/PSNR and negative LPIPS favour
  the per-event terms. All: all test frames; mid: the mid-gap frames. O.: moving object. Withheld events, same runs,
  protocol of \cref{tab:horizon}: Chamfer (\cref{sec:supp_protocol}) and F1 (\cref{tab:heldout_full}) over the 20
  withheld windows, mid: the 8 windows 150--200\,ms from the nearest RGB frame; Sign: sign agreement of the window
  integral (\cref{sec:supp_protocol}, ``Round trip''), over the withheld windows of 66--76 test frames per scene. F1
  and Sign have no mid-gap value (--). Negative Chamfer and positive F1 and Sign favour the per-event terms. On
  Sunflower the image metrics are comparable: SSIM, LPIPS and the object metrics differ by less than the run-to-run
  variation (the difference between the two runs with the per-event terms, at least 0.001, or 0.05\,dB for PSNR), and
  PSNR by at most 0.26\,dB.}
  \label{tab:pe_where}
  \footnotesize
  \setlength{\tabcolsep}{4pt}
\begin{tabular}{@{}llccccccccc@{}}
  \toprule
  & & \multicolumn{6}{c}{Test frames} & \multicolumn{3}{c@{}}{Withheld events} \\
  \cmidrule(lr){3-8}\cmidrule(l){9-11}
  Scene & & SSIM & LPIPS & O.\,SSIM & O.\,LPIPS & PSNR & O.\,PSNR & Chamfer & F1 & Sign \\
  \midrule
    Bird      & all & +0.0006 & +0.0011 & +0.0081 & $-$0.0028 & +0.02 & +0.28 & $-$0.032 & +0.024 & +0.016 \\
              & mid & +0.0008 & $-$0.0005 & +0.0083 & $-$0.0088 & +0.06 & +0.28 & $-$0.038 & -- & -- \\
    Excavator & all & +0.0018 & +0.0018 & +0.0096 & +0.0033 & +0.22 & +0.38 & $-$0.038 & +0.051 & +0.037 \\
              & mid & +0.0018 & +0.0010 & +0.0097 & +0.0025 & +0.20 & +0.31 & $-$0.044 & -- & -- \\
    Jeep      & all & +0.0029 & $-$0.0020 & +0.0181 & $-$0.0045 & +0.32 & +0.57 & $-$0.034 & +0.043 & +0.014 \\
              & mid & +0.0043 & $-$0.0029 & +0.0251 & $-$0.0080 & +0.45 & +0.79 & $-$0.047 & -- & -- \\
    Sunflower & all & $-$0.0007 & +0.0026 & $-$0.0024 & +0.0035 & $-$0.21 & $-$0.32 & $-$0.003 & $-$0.002 & +0.002 \\
              & mid & $-$0.0008 & +0.0025 & $-$0.0016 & +0.0027 & $-$0.26 & $-$0.35 & $-$0.002 & -- & -- \\
  \bottomrule
\end{tabular}

\end{table*}
}{}

\begin{table*}[h]
  \centering
  \caption{\textbf{Per-event terms vs.\ count integrals} (strict protocol, final iteration). Per-event: the route
  ablation control, sensor fixed. Binned: the same model with the per-event terms and $\Lquiet$ off, keeping anchored count
  integrals at knots spaced by the bin width and CMax. Obj.: moving-object PSNR; Mid obj.: object PSNR on mid-gap frames.}
  \label{tab:binned}
  \small
  \resizebox{\linewidth}{!}{%
\begin{tabular}{l|ccc|ccc|ccc|ccc|ccc}
\toprule
 & \multicolumn{3}{c|}{per-event (control)} & \multicolumn{3}{c|}{binned 50\,ms} & \multicolumn{3}{c|}{binned 25\,ms} & \multicolumn{3}{c|}{binned 10\,ms} & \multicolumn{3}{c}{binned 5\,ms} \\
Cell & Full & Obj. & Mid obj. & Full & Obj. & Mid obj. & Full & Obj. & Mid obj. & Full & Obj. & Mid obj. & Full & Obj. & Mid obj. \\
\midrule
Bird, 2.5\,fps & \mo{32.36} & \mo{25.99} & \mo{24.58} & \mo{31.79}\lowseed{1} & \mo{25.03}\lowseed{1} & \mo{23.48}\lowseed{1} & \mo{31.65}\lowseed{1} & \mo{24.98}\lowseed{1} & \mo{23.45}\lowseed{1} & \mo{31.62}\lowseed{1} & \mo{25.10}\lowseed{1} & \mo{23.52}\lowseed{1} & \mo{31.73}\lowseed{1} & \mo{25.05}\lowseed{1} & \mo{23.60}\lowseed{1} \\
Bird, 1.25\,fps & \mo{29.00} & \mo{23.13} & \mo{22.70} & \mo{28.33}\lowseed{1} & \mo{22.35}\lowseed{1} & \mo{21.71}\lowseed{1} & \mo{28.42}\lowseed{1} & \mo{22.42}\lowseed{1} & \mo{21.73}\lowseed{1} & \mo{28.48}\lowseed{1} & \mo{22.45}\lowseed{1} & \mo{21.66}\lowseed{1} & \mo{28.36}\lowseed{1} & \mo{22.36}\lowseed{1} & \mo{21.69}\lowseed{1} \\
Excavator, 2.5\,fps & \mo{31.38} & \mo{26.48} & \mo{25.32} & \mo{30.32}\lowseed{1} & \mo{25.51}\lowseed{1} & \mo{24.31}\lowseed{1} & \mo{30.80}\lowseed{1} & \mo{25.64}\lowseed{1} & \mo{24.36}\lowseed{1} & \mo{30.64}\lowseed{1} & \mo{25.57}\lowseed{1} & \mo{24.29}\lowseed{1} & \mo{30.73}\lowseed{1} & \mo{25.63}\lowseed{1} & \mo{24.23}\lowseed{1} \\
\bottomrule
\end{tabular}%
}

\end{table*}

\paragraph{Per-event terms at 1.25\,fps.}
\Cref{tab:pe_chamfer} repeats the withheld-event comparison of \cref{tab:pe_where} with the RGB frames thinned to
1.25\,fps: the same two configurations, each trained twice at that rate and scored with the protocol of
\cref{tab:horizon}. The per-event terms lower the Chamfer distance on all four scenes at both RGB rates, with each difference larger than the observed run-to-run spread; at 1.25\,fps by 0.029, 0.053, 0.052 and 0.015 on Bird, Excavator, Jeep and
Sunflower, and F1 and sign agreement favour them on all four scenes. On Excavator, Jeep and Sunflower the gain at
1.25\,fps is larger than at 2.5\,fps, and the largest gain is in the Bird windows farthest from an RGB frame (0.066).

\begin{table*}[h]
  \centering
  \caption{\textbf{Per-event terms improve withheld-event prediction at both RGB rates} (single-pair scenes; the two
  configurations of \cref{tab:pe_where}, trained at 2.5 and at 1.25\,fps RGB; mean of two runs per arm, both arms of a
  pair on one GPU type). Chamfer (ON): with the per-event terms. Other columns: with minus without the per-event
  terms, so negative Chamfer and positive AUC, F1 and Sign favour the per-event terms. Coloured where the difference
  exceeds the run-to-run spread (the difference between the two runs with the per-event terms, in brackets for
  Chamfer) and both runs without the terms lie on that side: \abw{red}, worse without the terms; \abb{blue}, better.
  Metrics as in \cref{tab:heldout_full}, over the 20 withheld windows; Sign over the withheld windows of 66--76
  (2.5\,fps) and 61--71 (1.25\,fps) test frames per scene. Near / mid: the withheld windows 50--100 / 150--200\,ms
  (2.5\,fps) and 50--200 / 250--400\,ms (1.25\,fps) from the nearest RGB frame. The gain is larger mid-gap in most
  cells, up to 0.066 on Bird at 1.25\,fps.}
  \label{tab:pe_chamfer}
  \footnotesize
\resizebox{\linewidth}{!}{%
\begin{tabular}{llcccccccc}
\toprule
Scene & RGB & Chamfer (ON) & Chamfer$\downarrow$ & AUC$_{\to}\uparrow$ & AUC$_{\leftarrow}\uparrow$ & F1$\uparrow$ & Sign$\uparrow$ & Chamfer near & Chamfer mid \\
\midrule
\multirow{2}{*}{Bird} & 2.5\,fps & 0.253 & \abw{$-$0.032} (0.003) & \abw{+0.013} & \abw{+0.024} & \abw{+0.024} & \abw{+0.016} & \abw{$-$0.028} (0.007) & \abw{$-$0.038} (0.004) \\
 & 1.25\,fps & 0.313 & \abw{$-$0.029} (0.007) & \abw{+0.012} & \abw{+0.020} & \abw{+0.011} & \abw{+0.016} & \abw{$-$0.016} (0.004) & \abw{$-$0.066} (0.015) \\
\midrule
\multirow{2}{*}{Excavator} & 2.5\,fps & 0.331 & \abw{$-$0.038} (0.010) & \abw{+0.020} & \abw{+0.031} & \abw{+0.051} & \abw{+0.037} & \abw{$-$0.034} (0.015) & \abw{$-$0.044} (0.002) \\
 & 1.25\,fps & 0.348 & \abw{$-$0.053} (0.003) & \abw{+0.018} & \abw{+0.051} & \abw{+0.060} & \abw{+0.038} & \abw{$-$0.050} (0.001) & \abw{$-$0.056} (0.004) \\
\midrule
\multirow{2}{*}{Jeep} & 2.5\,fps & 0.239 & \abw{$-$0.034} (0.007) & \abw{+0.014} & \abw{+0.036} & \abw{+0.043} & \abw{+0.014} & \abw{$-$0.026} (0.004) & \abw{$-$0.047} (0.012) \\
 & 1.25\,fps & 0.289 & \abw{$-$0.052} (0.007) & \abw{+0.020} & \abw{+0.054} & \abw{+0.057} & \abw{+0.032} & \abw{$-$0.056} (0.008) & \abw{$-$0.041} (0.005) \\
\midrule
\multirow{2}{*}{Sunflower} & 2.5\,fps & 0.225 & \abw{$-$0.003} (0.001) & $-$0.001 & 0.000 & \abb{$-$0.002} & \abw{+0.002} & $-$0.004 (0.003) & $-$0.002 (0.003) \\
 & 1.25\,fps & 0.284 & \abw{$-$0.015} (0.004) & +0.004 & +0.016 & \abw{+0.011} & \abw{+0.017} & \abw{$-$0.011} (0.001) & \abw{$-$0.026} (0.014) \\
\bottomrule
\end{tabular}%
}

\end{table*}

\subsection{Reconstruction across temporal distance}

\Cref{fig:gaplead} reports the reconstruction advantage over E-D3DGS
as a function of distance to the nearest RGB training observation.
This complements the aggregate frame-rate sweep by showing how the
comparison changes within the gaps between observed frames.

\begin{figure}[tbp]
  \centering
  \includegraphics[width=\linewidth]{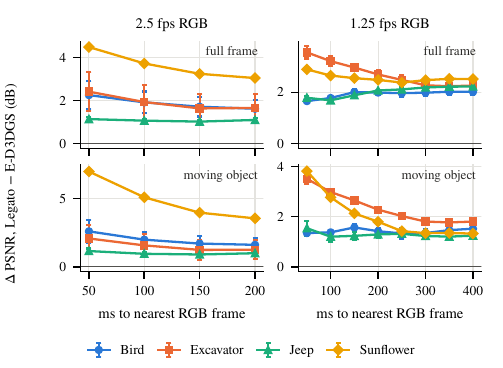}
  \caption{\textbf{Lead over E-D3DGS by time to the nearest RGB frame} (strict protocol, final iteration; the runs of
  \cref{tab:main,tab:main_d}). Each point: \method minus official E-D3DGS in PSNR, averaged over the test frames at that
  distance from the nearest training frame (50\,ms per frame). Bars: the larger run-to-run standard deviation of the
  two methods.}
  \label{fig:gaplead}
\end{figure}

\subsection{Qualitative reconstruction comparisons}

The following figures provide visual examples of intermediate reconstruction
and appearance fidelity. Frames are selected by the criteria stated in each
caption, and the same crop or display scale is used across methods within
each comparison. These selected examples complement, but do not replace,
sequence-wide quantitative evaluation.

\begin{figure}[tbp]
  \centering
\setlength{\tabcolsep}{0.6pt}\renewcommand{\arraystretch}{0.6}
\begin{tabular}{@{}c@{\hspace{2pt}}cccc@{}}
 & \scriptsize Ground truth & \scriptsize Def3DGS (RGB) & \scriptsize E-D3DGS & \scriptsize \textbf{\method} \\[2pt]
\rotatebox{90}{\parbox{0.237\linewidth}{\centering\scriptsize Bird}} & \includegraphics[width=0.237\linewidth]{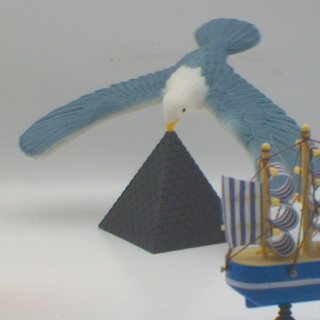} & \includegraphics[width=0.237\linewidth]{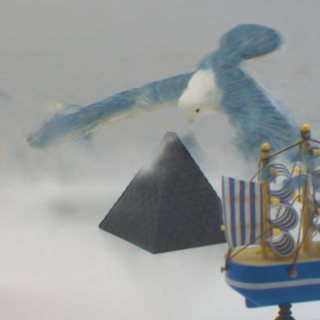} & \includegraphics[width=0.237\linewidth]{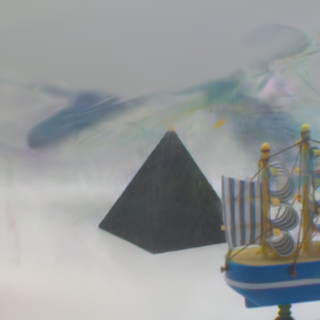} & \includegraphics[width=0.237\linewidth]{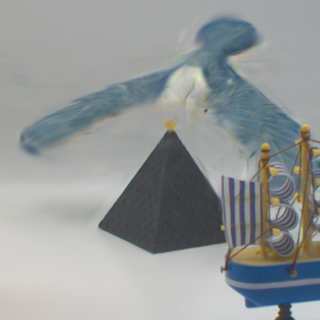} \\
 & \tiny frame 71 & \tiny 19.85\,dB & \tiny 20.70\,dB & \tiny 28.33\,dB \\[2pt]
\rotatebox{90}{\parbox{0.237\linewidth}{\centering\scriptsize Excavator}} & \includegraphics[width=0.237\linewidth]{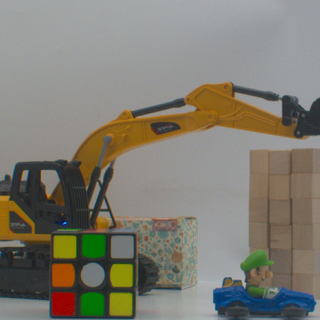} & \includegraphics[width=0.237\linewidth]{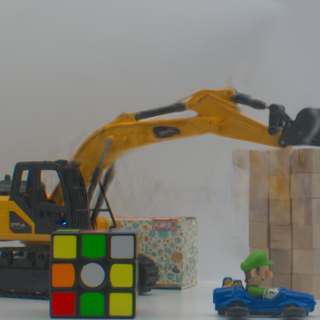} & \includegraphics[width=0.237\linewidth]{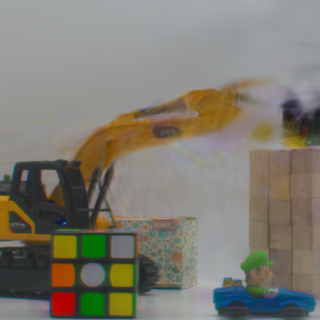} & \includegraphics[width=0.237\linewidth]{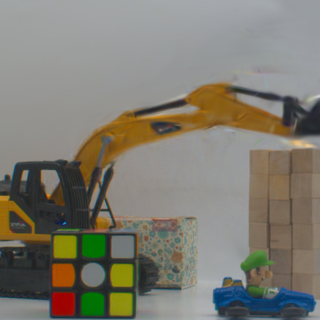} \\
 & \tiny frame 175 & \tiny 18.46\,dB & \tiny 21.80\,dB & \tiny 28.63\,dB \\[2pt]
\rotatebox{90}{\parbox{0.237\linewidth}{\centering\scriptsize Jeep}} & \includegraphics[width=0.237\linewidth]{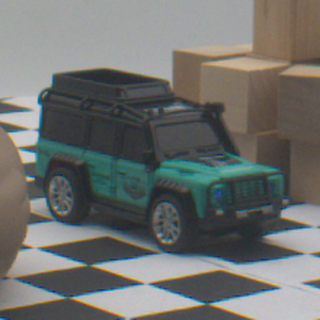} & \includegraphics[width=0.237\linewidth]{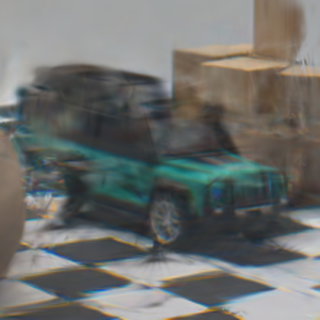} & \includegraphics[width=0.237\linewidth]{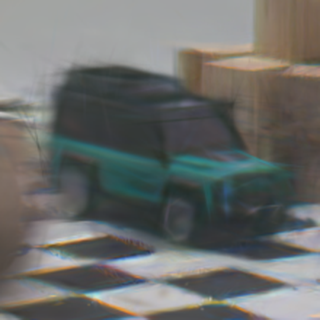} & \includegraphics[width=0.237\linewidth]{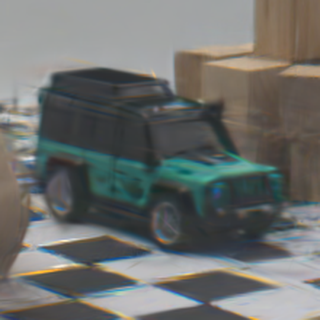} \\
 & \tiny frame 67 & \tiny 18.85\,dB & \tiny 19.36\,dB & \tiny 24.11\,dB \\[2pt]
\rotatebox{90}{\parbox{0.237\linewidth}{\centering\scriptsize Sunflower}} & \includegraphics[width=0.237\linewidth]{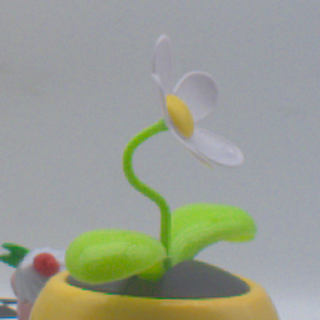} & \includegraphics[width=0.237\linewidth]{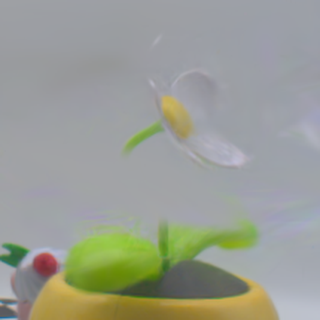} & \includegraphics[width=0.237\linewidth]{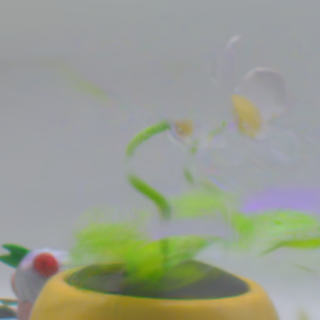} & \includegraphics[width=0.237\linewidth]{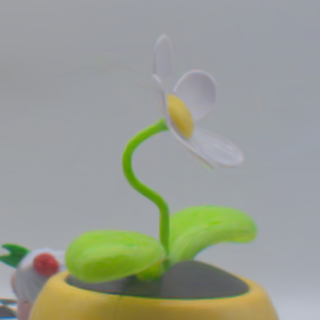} \\
 & \tiny frame 145 & \tiny 18.17\,dB & \tiny 19.44\,dB & \tiny 30.50\,dB \\[2pt]
\end{tabular}

  \caption{\textbf{Selected high-margin frames, four single-pair scenes} (2.5\,fps RGB, strict protocol). Per scene, among the
  report-set test frames whose object mask covers at least 1\,\% of the image, the frame where \method's smallest
  margin over Def3DGS and E-D3DGS is largest; these frames are 50--150\,ms from the nearest RGB frame. Crops follow
  the mask's largest part; the same crop for every method. Def3DGS is trained on RGB alone. Numbers: each run's
  moving-object PSNR on this frame. \method: the runs of \cref{tab:main}, final iteration.}
  \label{fig:qual_mono}
\end{figure}

\begin{figure*}[tbp]
  \centering
\setlength{\tabcolsep}{0.6pt}\renewcommand{\arraystretch}{0.5}
\begin{tabular}{@{}c@{\hspace{2pt}}ccccccc@{}}
 & \scriptsize Ground truth & \scriptsize Def3DGS (RGB) & \scriptsize 4D-GS (RGB) & \scriptsize Event-4DGS & \scriptsize E-D3DGS & \scriptsize EdMCGS & \scriptsize \textbf{\method} \\[2pt]
\rotatebox{90}{\parbox{0.118\linewidth}{\centering\tiny Bird\\ frame 141\\ 150\,ms to RGB}} & \includegraphics[width=0.118\linewidth]{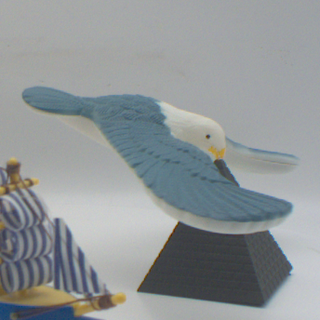} & \includegraphics[width=0.118\linewidth]{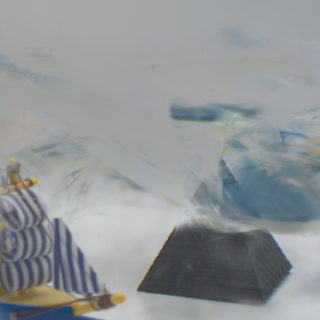} & \includegraphics[width=0.118\linewidth]{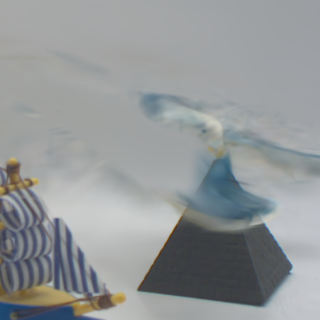} & \includegraphics[width=0.118\linewidth]{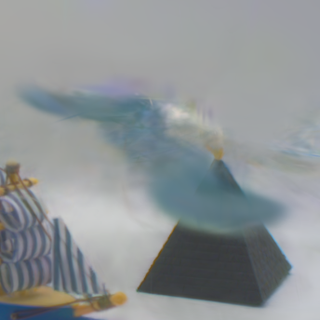} & \includegraphics[width=0.118\linewidth]{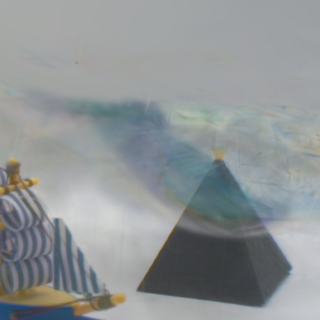} & \includegraphics[width=0.118\linewidth]{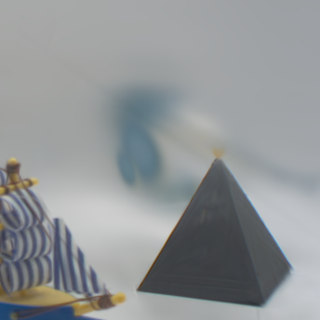} & \includegraphics[width=0.118\linewidth]{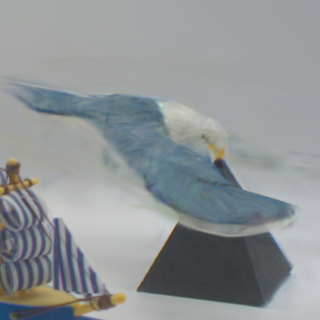} \\
 & \tiny mask LPIPS & \tiny 0.341\,{\fontsize{4}{4}\selectfont(16.8\,dB)} & \tiny 0.294\,{\fontsize{4}{4}\selectfont(18.4\,dB)} & \tiny 0.250\,{\fontsize{4}{4}\selectfont(24.7\,dB)} & \tiny 0.278\,{\fontsize{4}{4}\selectfont(22.7\,dB)} & \tiny 0.358\,{\fontsize{4}{4}\selectfont(18.7\,dB)} & \tiny \bfseries 0.111\,{\fontsize{4}{4}\selectfont(26.1\,dB)} \\[2pt]
\rotatebox{90}{\parbox{0.118\linewidth}{\centering\tiny Bird\\ frame 196\\ 200\,ms to RGB}} & \includegraphics[width=0.118\linewidth]{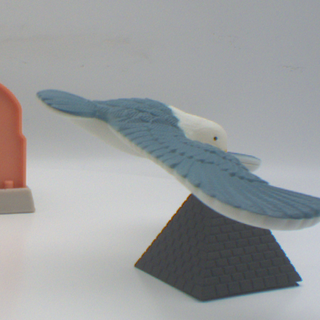} & \includegraphics[width=0.118\linewidth]{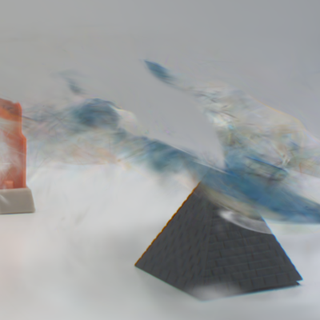} & \includegraphics[width=0.118\linewidth]{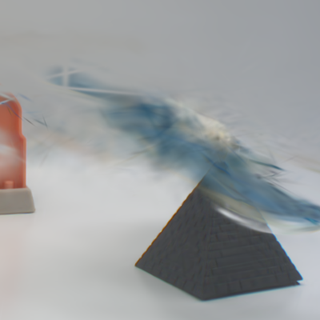} & \includegraphics[width=0.118\linewidth]{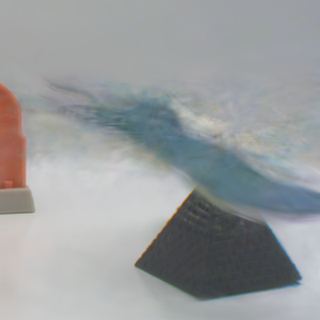} & \includegraphics[width=0.118\linewidth]{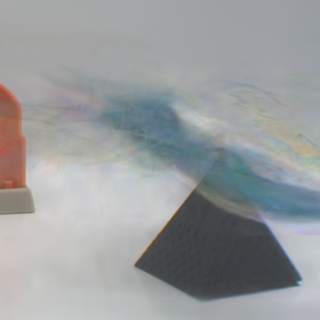} & \includegraphics[width=0.118\linewidth]{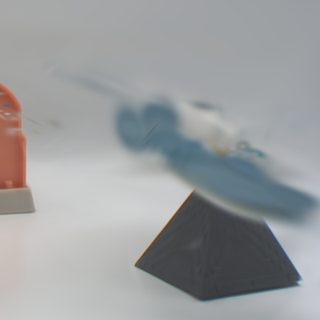} & \includegraphics[width=0.118\linewidth]{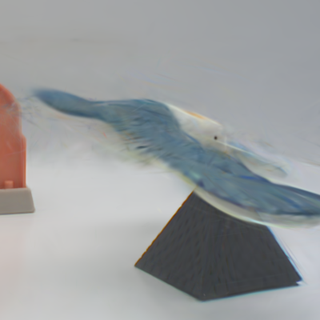} \\
 & \tiny mask LPIPS & \tiny 0.281\,{\fontsize{4}{4}\selectfont(18.3\,dB)} & \tiny 0.221\,{\fontsize{4}{4}\selectfont(20.8\,dB)} & \tiny 0.226\,{\fontsize{4}{4}\selectfont(22.0\,dB)} & \tiny 0.243\,{\fontsize{4}{4}\selectfont(21.4\,dB)} & \tiny 0.267\,{\fontsize{4}{4}\selectfont(21.1\,dB)} & \tiny \bfseries 0.103\,{\fontsize{4}{4}\selectfont(24.2\,dB)} \\[2pt]
\rotatebox{90}{\parbox{0.118\linewidth}{\centering\tiny Excavator\\ frame 67\\ 150\,ms to RGB}} & \includegraphics[width=0.118\linewidth]{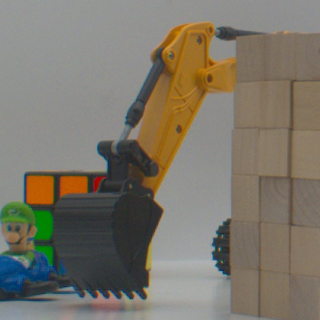} & \includegraphics[width=0.118\linewidth]{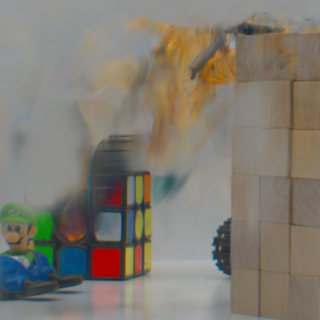} & \includegraphics[width=0.118\linewidth]{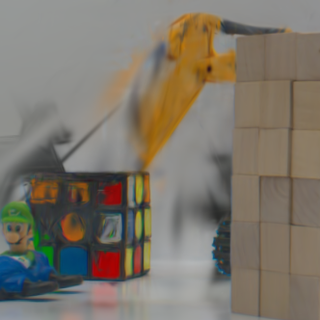} & \includegraphics[width=0.118\linewidth]{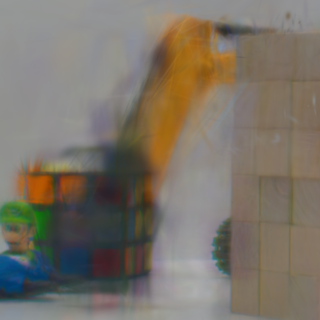} & \includegraphics[width=0.118\linewidth]{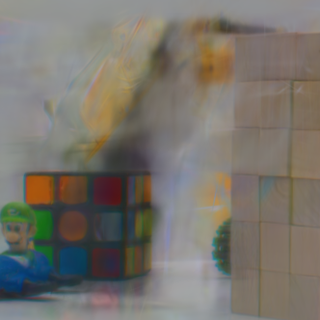} & \includegraphics[width=0.118\linewidth]{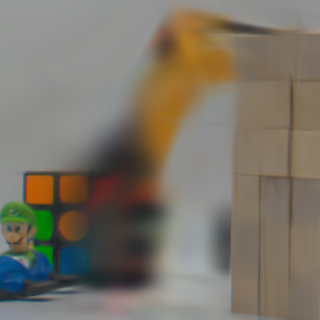} & \includegraphics[width=0.118\linewidth]{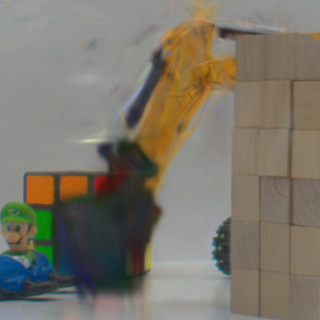} \\
 & \tiny mask LPIPS & \tiny 0.239\,{\fontsize{4}{4}\selectfont(17.3\,dB)} & \tiny 0.220\,{\fontsize{4}{4}\selectfont(17.3\,dB)} & \tiny 0.254\,{\fontsize{4}{4}\selectfont(22.5\,dB)} & \tiny 0.301\,{\fontsize{4}{4}\selectfont(19.8\,dB)} & \tiny 0.349\,{\fontsize{4}{4}\selectfont(20.2\,dB)} & \tiny \bfseries 0.118\,{\fontsize{4}{4}\selectfont(25.3\,dB)} \\[2pt]
\rotatebox{90}{\parbox{0.118\linewidth}{\centering\tiny Excavator\\ frame 172\\ 200\,ms to RGB}} & \includegraphics[width=0.118\linewidth]{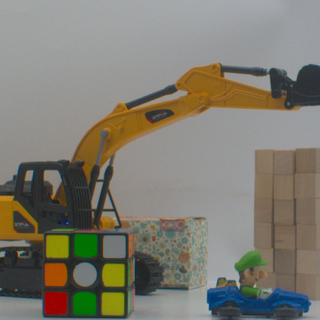} & \includegraphics[width=0.118\linewidth]{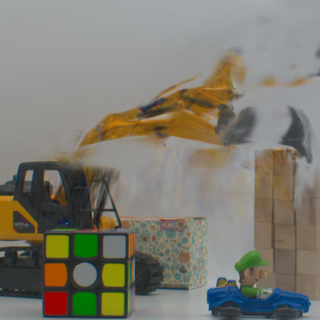} & \includegraphics[width=0.118\linewidth]{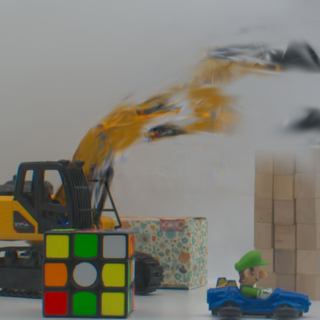} & \includegraphics[width=0.118\linewidth]{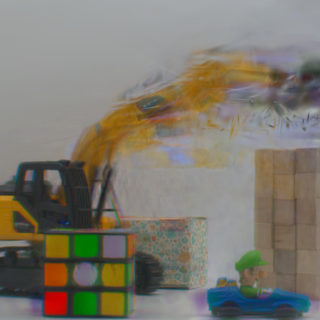} & \includegraphics[width=0.118\linewidth]{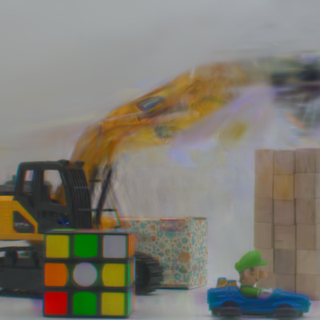} & \includegraphics[width=0.118\linewidth]{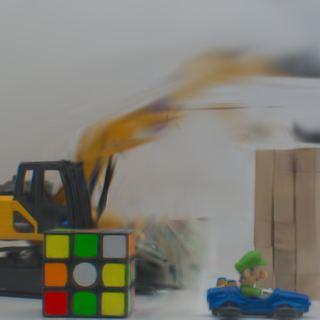} & \includegraphics[width=0.118\linewidth]{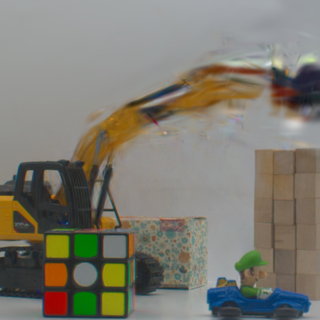} \\
 & \tiny mask LPIPS & \tiny 0.185\,{\fontsize{4}{4}\selectfont(16.6\,dB)} & \tiny 0.163\,{\fontsize{4}{4}\selectfont(16.9\,dB)} & \tiny 0.200\,{\fontsize{4}{4}\selectfont(21.1\,dB)} & \tiny 0.199\,{\fontsize{4}{4}\selectfont(20.4\,dB)} & \tiny 0.239\,{\fontsize{4}{4}\selectfont(17.1\,dB)} & \tiny \bfseries 0.117\,{\fontsize{4}{4}\selectfont(23.1\,dB)} \\[2pt]
\rotatebox{90}{\parbox{0.118\linewidth}{\centering\tiny Jeep\\ frame 44\\ 200\,ms to RGB}} & \includegraphics[width=0.118\linewidth]{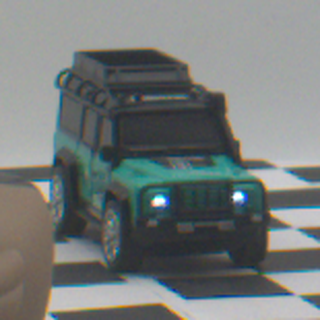} & \includegraphics[width=0.118\linewidth]{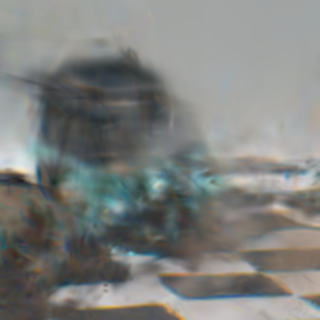} & \includegraphics[width=0.118\linewidth]{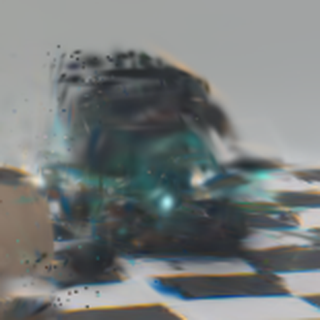} & \includegraphics[width=0.118\linewidth]{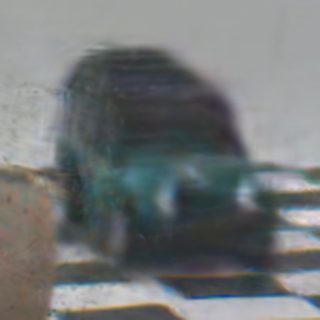} & \includegraphics[width=0.118\linewidth]{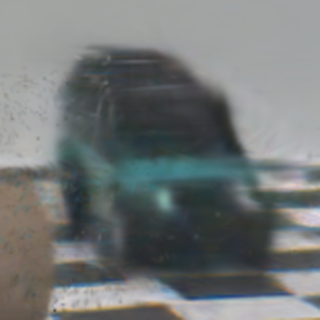} & \includegraphics[width=0.118\linewidth]{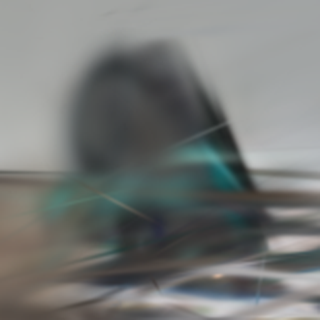} & \includegraphics[width=0.118\linewidth]{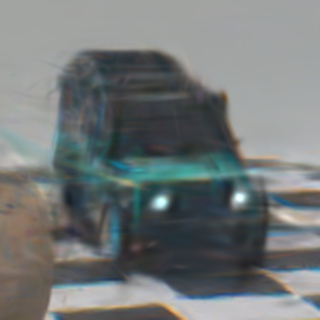} \\
 & \tiny mask LPIPS & \tiny 0.374\,{\fontsize{4}{4}\selectfont(14.5\,dB)} & \tiny 0.279\,{\fontsize{4}{4}\selectfont(17.1\,dB)} & \tiny 0.284\,{\fontsize{4}{4}\selectfont(21.2\,dB)} & \tiny 0.285\,{\fontsize{4}{4}\selectfont(21.7\,dB)} & \tiny 0.427\,{\fontsize{4}{4}\selectfont(18.0\,dB)} & \tiny \bfseries 0.134\,{\fontsize{4}{4}\selectfont(23.1\,dB)} \\[2pt]
\rotatebox{90}{\parbox{0.118\linewidth}{\centering\tiny Jeep\\ frame 68\\ 200\,ms to RGB}} & \includegraphics[width=0.118\linewidth]{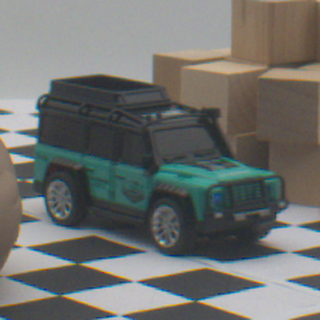} & \includegraphics[width=0.118\linewidth]{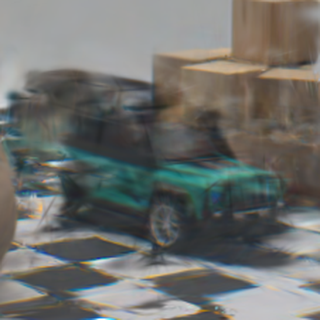} & \includegraphics[width=0.118\linewidth]{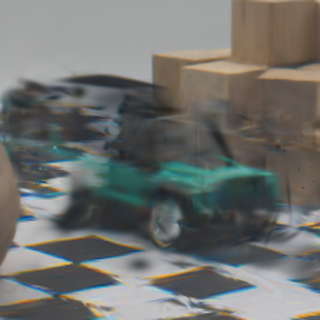} & \includegraphics[width=0.118\linewidth]{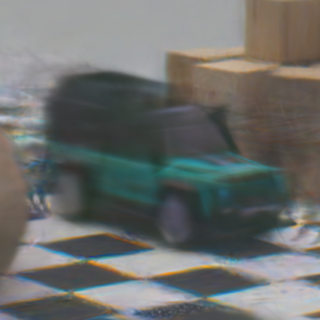} & \includegraphics[width=0.118\linewidth]{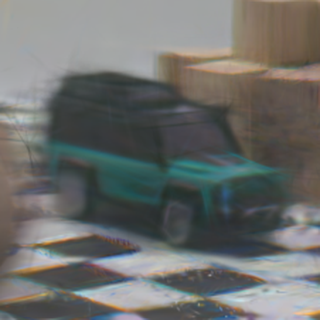} & \includegraphics[width=0.118\linewidth]{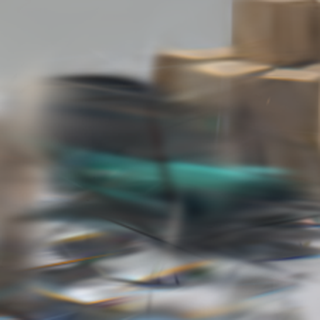} & \includegraphics[width=0.118\linewidth]{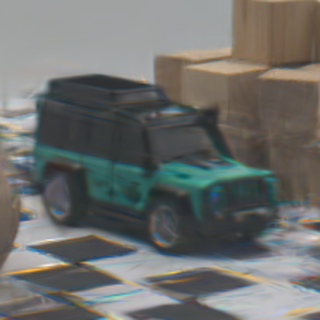} \\
 & \tiny mask LPIPS & \tiny 0.235\,{\fontsize{4}{4}\selectfont(18.1\,dB)} & \tiny 0.244\,{\fontsize{4}{4}\selectfont(17.4\,dB)} & \tiny 0.271\,{\fontsize{4}{4}\selectfont(19.6\,dB)} & \tiny 0.269\,{\fontsize{4}{4}\selectfont(19.7\,dB)} & \tiny 0.412\,{\fontsize{4}{4}\selectfont(18.4\,dB)} & \tiny \bfseries 0.133\,{\fontsize{4}{4}\selectfont(23.8\,dB)} \\[2pt]
\rotatebox{90}{\parbox{0.118\linewidth}{\centering\tiny Sunflower\\ frame 291\\ 150\,ms to RGB}} & \includegraphics[width=0.118\linewidth]{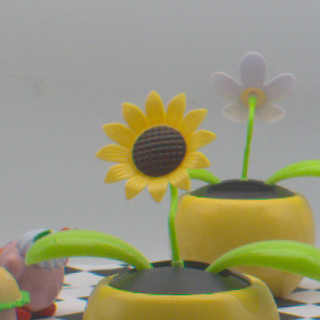} & \includegraphics[width=0.118\linewidth]{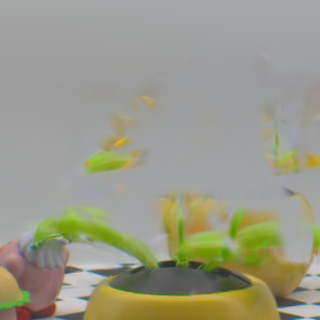} & \includegraphics[width=0.118\linewidth]{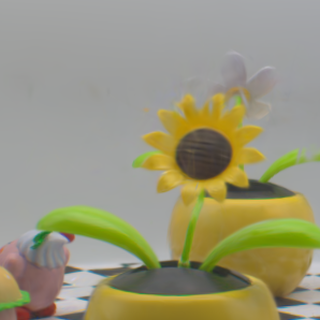} & \includegraphics[width=0.118\linewidth]{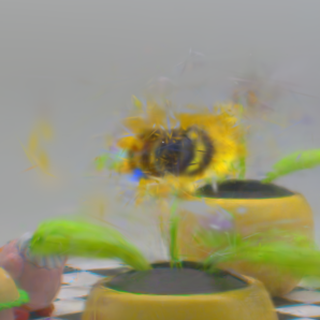} & \includegraphics[width=0.118\linewidth]{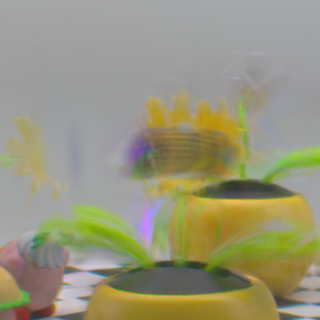} & \includegraphics[width=0.118\linewidth]{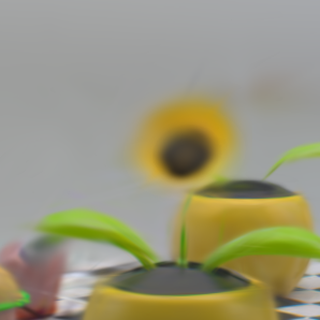} & \includegraphics[width=0.118\linewidth]{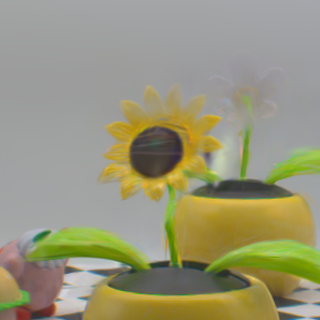} \\
 & \tiny mask LPIPS & \tiny 0.325\,{\fontsize{4}{4}\selectfont(15.5\,dB)} & \tiny 0.299\,{\fontsize{4}{4}\selectfont(15.0\,dB)} & \tiny 0.267\,{\fontsize{4}{4}\selectfont(18.5\,dB)} & \tiny 0.309\,{\fontsize{4}{4}\selectfont(17.5\,dB)} & \tiny 0.330\,{\fontsize{4}{4}\selectfont(16.2\,dB)} & \tiny \bfseries 0.105\,{\fontsize{4}{4}\selectfont(22.4\,dB)} \\[2pt]
\rotatebox{90}{\parbox{0.118\linewidth}{\centering\tiny Sunflower\\ frame 61\\ 150\,ms to RGB}} & \includegraphics[width=0.118\linewidth]{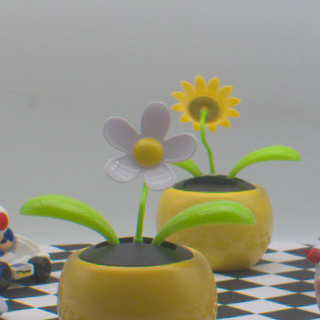} & \includegraphics[width=0.118\linewidth]{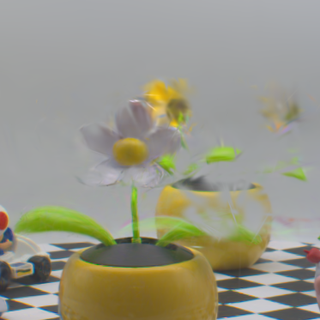} & \includegraphics[width=0.118\linewidth]{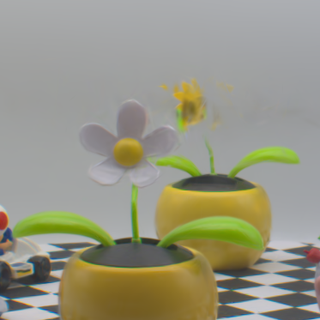} & \includegraphics[width=0.118\linewidth]{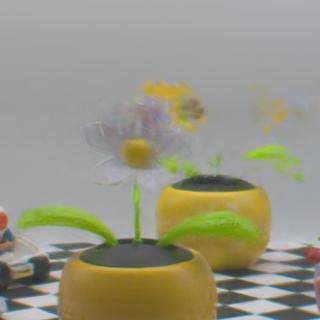} & \includegraphics[width=0.118\linewidth]{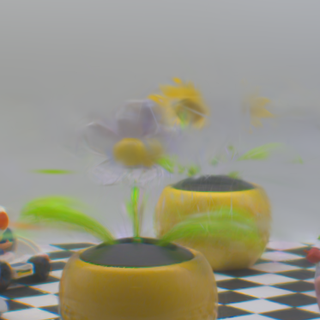} & \includegraphics[width=0.118\linewidth]{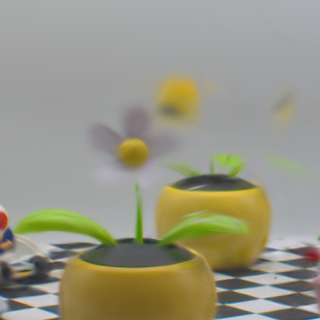} & \includegraphics[width=0.118\linewidth]{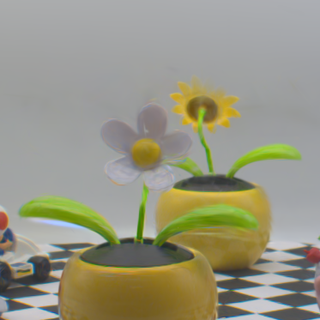} \\
 & \tiny mask LPIPS & \tiny 0.335\,{\fontsize{4}{4}\selectfont(15.6\,dB)} & \tiny 0.220\,{\fontsize{4}{4}\selectfont(17.4\,dB)} & \tiny 0.249\,{\fontsize{4}{4}\selectfont(18.7\,dB)} & \tiny 0.273\,{\fontsize{4}{4}\selectfont(19.1\,dB)} & \tiny 0.307\,{\fontsize{4}{4}\selectfont(17.4\,dB)} & \tiny \bfseries 0.078\,{\fontsize{4}{4}\selectfont(23.8\,dB)} \\[2pt]
\end{tabular}

  \caption{\textbf{Selected low-LPIPS frames, four single-pair scenes} (2.5\,fps RGB, strict protocol; the
  runs of \cref{tab:main}, final iteration). Selection rule, applied to the report-set test frames whose object
  mask covers at least 1\,\% of the image: frame 1 maximises \method's smallest moving-object LPIPS margin over all five
  baselines, among frames where \method\ also has the lowest full-frame LPIPS; frame 2 is the best such frame at least
  1\,s from frame 1, preferring a frame at least 100\,ms from the nearest RGB frame when its margin is within 80\,\% of
  the best. Crops follow the mask's largest part; same crop for every method. Numbers: moving-object LPIPS (lower is
  better), with moving-object PSNR in brackets. Tiles are re-renders that match the evaluation within 0.05\,dB PSNR.}
  \label{fig:lpips_mono}
\end{figure*}

\begin{figure*}[tbp]
  \centering
\setlength{\tabcolsep}{0.6pt}\renewcommand{\arraystretch}{0.5}
\begin{tabular}{@{}c@{\hspace{2pt}}ccccccc@{}}
 & \scriptsize Ground truth & \scriptsize Def3DGS (RGB) & \scriptsize 4D-GS (RGB) & \scriptsize Event-4DGS$^{\ddagger}$ & \scriptsize E-D3DGS & \scriptsize EdMCGS & \scriptsize \textbf{\method} \\[2pt]
\rotatebox{90}{\parbox{0.118\linewidth}{\centering\tiny Tube roll\\ cam.\ 4, frame 1361\\ 300\,ms to RGB}} & \includegraphics[width=0.118\linewidth]{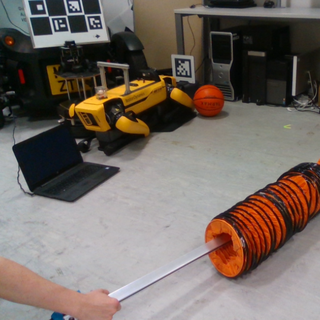} & \includegraphics[width=0.118\linewidth]{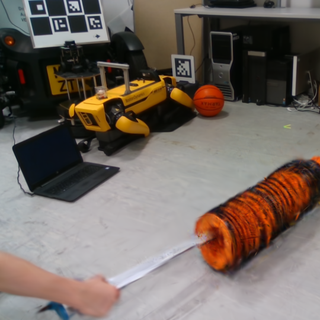} & \includegraphics[width=0.118\linewidth]{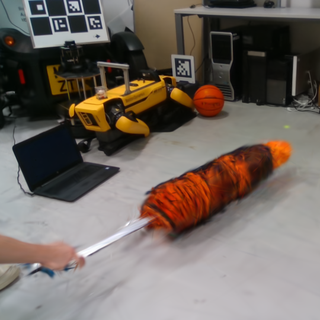} & \includegraphics[width=0.118\linewidth]{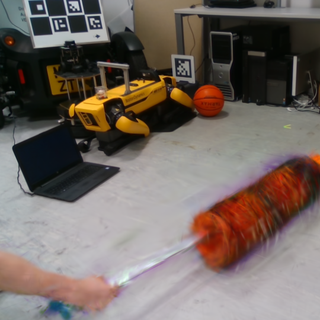} & \includegraphics[width=0.118\linewidth]{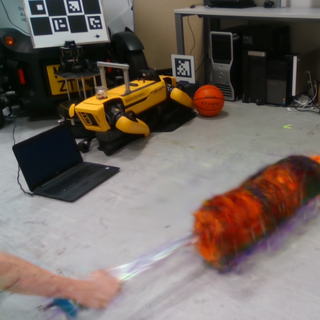} & \includegraphics[width=0.118\linewidth]{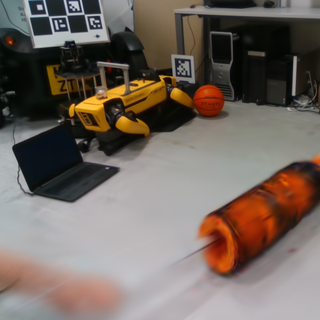} & \includegraphics[width=0.118\linewidth]{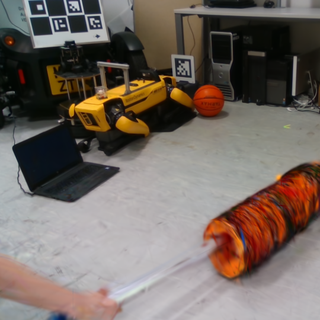} \\
 & \tiny mask LPIPS & \tiny 0.175\,{\fontsize{4}{4}\selectfont(17.7\,dB)} & \tiny 0.437\,{\fontsize{4}{4}\selectfont(10.9\,dB)} & \tiny 0.228\,{\fontsize{4}{4}\selectfont(16.2\,dB)} & \tiny 0.254\,{\fontsize{4}{4}\selectfont(15.8\,dB)} & \tiny 0.266\,{\fontsize{4}{4}\selectfont(19.1\,dB)} & \tiny \bfseries 0.116\,{\fontsize{4}{4}\selectfont(24.2\,dB)} \\[2pt]
\rotatebox{90}{\parbox{0.118\linewidth}{\centering\tiny Tube roll\\ cam.\ 4, frame 1202\\ 200\,ms to RGB}} & \includegraphics[width=0.118\linewidth]{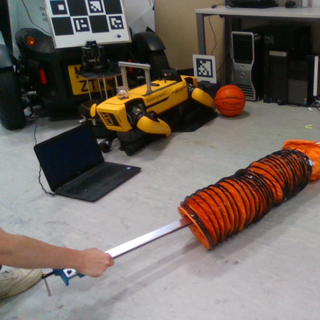} & \includegraphics[width=0.118\linewidth]{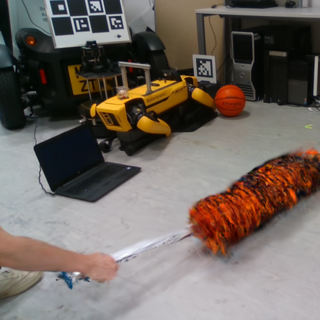} & \includegraphics[width=0.118\linewidth]{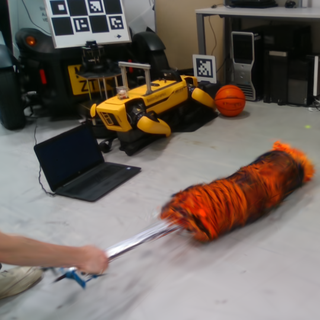} & \includegraphics[width=0.118\linewidth]{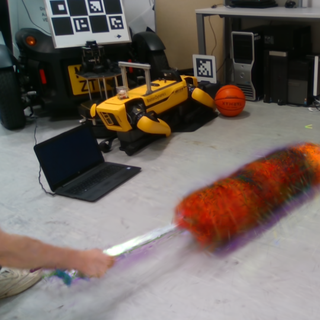} & \includegraphics[width=0.118\linewidth]{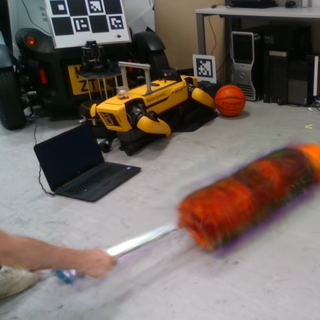} & \includegraphics[width=0.118\linewidth]{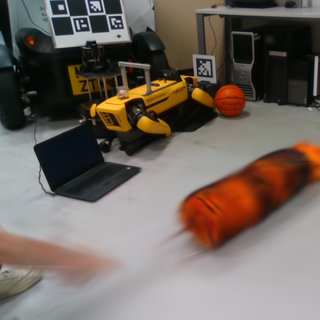} & \includegraphics[width=0.118\linewidth]{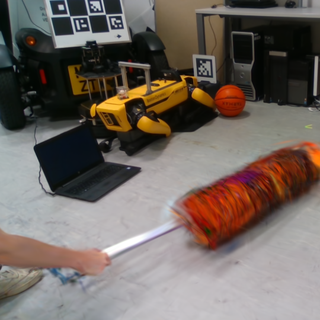} \\
 & \tiny mask LPIPS & \tiny 0.181\,{\fontsize{4}{4}\selectfont(17.0\,dB)} & \tiny 0.174\,{\fontsize{4}{4}\selectfont(18.0\,dB)} & \tiny 0.176\,{\fontsize{4}{4}\selectfont(22.5\,dB)} & \tiny 0.178\,{\fontsize{4}{4}\selectfont(22.8\,dB)} & \tiny 0.256\,{\fontsize{4}{4}\selectfont(22.1\,dB)} & \tiny \bfseries 0.123\,{\fontsize{4}{4}\selectfont(21.9\,dB)} \\[2pt]
\rotatebox{90}{\parbox{0.118\linewidth}{\centering\tiny Kick-ups\\ cam.\ 1, frame 804\\ 100\,ms to RGB}} & \includegraphics[width=0.118\linewidth]{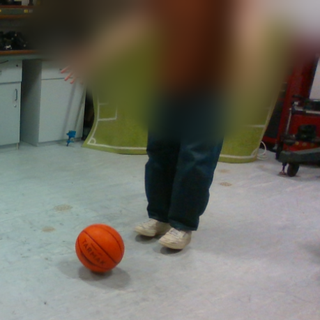} & \includegraphics[width=0.118\linewidth]{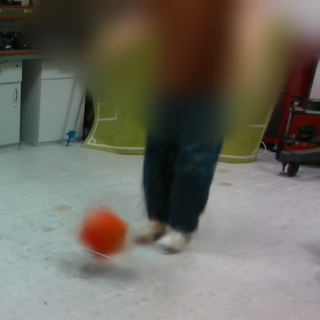} & \includegraphics[width=0.118\linewidth]{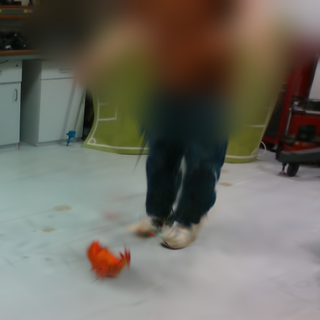} & \includegraphics[width=0.118\linewidth]{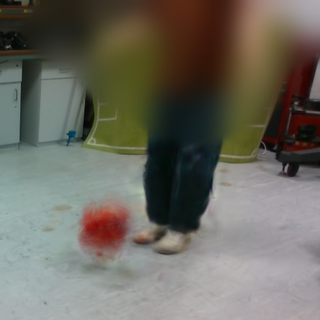} & \includegraphics[width=0.118\linewidth]{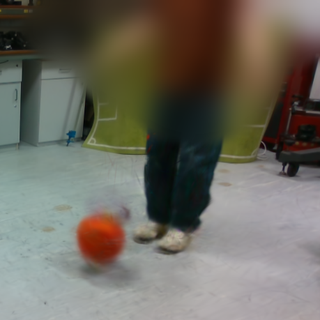} & \includegraphics[width=0.118\linewidth]{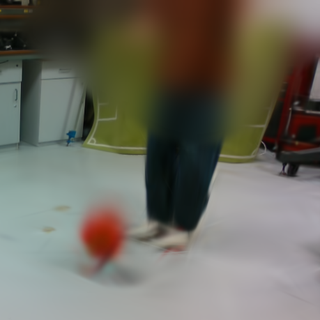} & \includegraphics[width=0.118\linewidth]{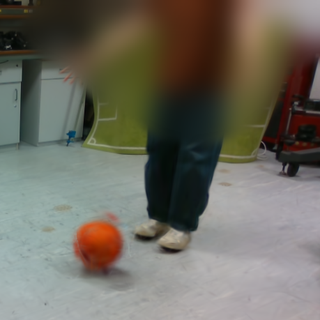} \\
 & \tiny mask LPIPS & \tiny 0.149\,{\fontsize{4}{4}\selectfont(22.4\,dB)} & \tiny 0.226\,{\fontsize{4}{4}\selectfont(18.6\,dB)} & \tiny 0.177\,{\fontsize{4}{4}\selectfont(20.8\,dB)} & \tiny 0.156\,{\fontsize{4}{4}\selectfont(21.8\,dB)} & \tiny 0.226\,{\fontsize{4}{4}\selectfont(20.9\,dB)} & \tiny \bfseries 0.068\,{\fontsize{4}{4}\selectfont(29.6\,dB)} \\[2pt]
\rotatebox{90}{\parbox{0.118\linewidth}{\centering\tiny Kick-ups\\ cam.\ 1, frame 642\\ 100\,ms to RGB}} & \includegraphics[width=0.118\linewidth]{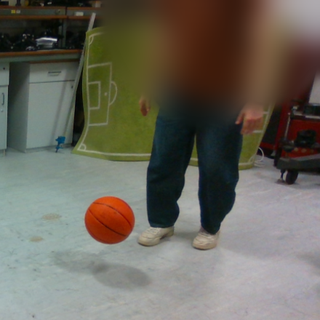} & \includegraphics[width=0.118\linewidth]{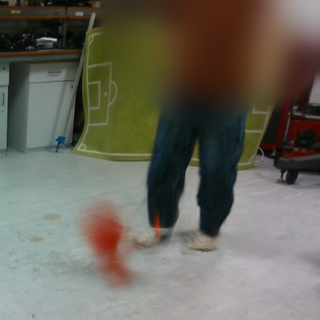} & \includegraphics[width=0.118\linewidth]{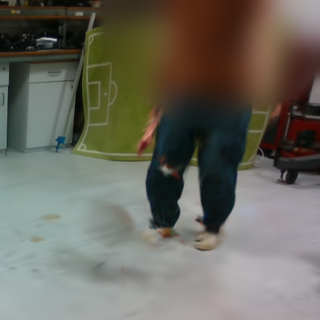} & \includegraphics[width=0.118\linewidth]{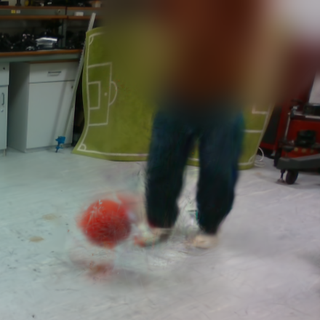} & \includegraphics[width=0.118\linewidth]{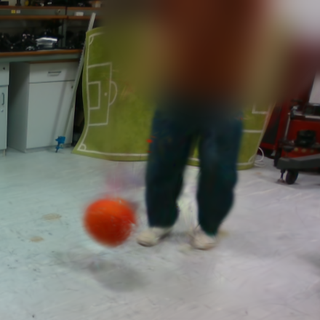} & \includegraphics[width=0.118\linewidth]{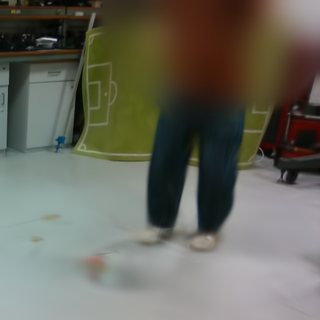} & \includegraphics[width=0.118\linewidth]{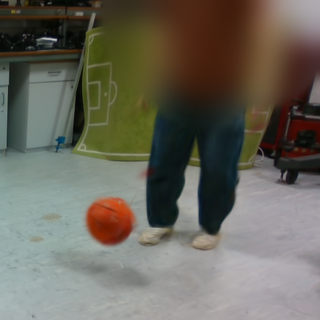} \\
 & \tiny mask LPIPS & \tiny 0.197\,{\fontsize{4}{4}\selectfont(20.3\,dB)} & \tiny 0.249\,{\fontsize{4}{4}\selectfont(19.1\,dB)} & \tiny 0.214\,{\fontsize{4}{4}\selectfont(22.5\,dB)} & \tiny 0.180\,{\fontsize{4}{4}\selectfont(23.7\,dB)} & \tiny 0.266\,{\fontsize{4}{4}\selectfont(19.2\,dB)} & \tiny \bfseries 0.103\,{\fontsize{4}{4}\selectfont(25.8\,dB)} \\[2pt]
\rotatebox{90}{\parbox{0.118\linewidth}{\centering\tiny Drop toys\\ cam.\ 1, frame 1986\\ 200\,ms to RGB}} & \includegraphics[width=0.118\linewidth]{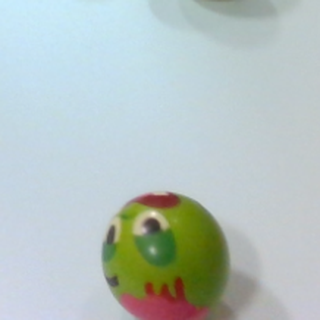} & \includegraphics[width=0.118\linewidth]{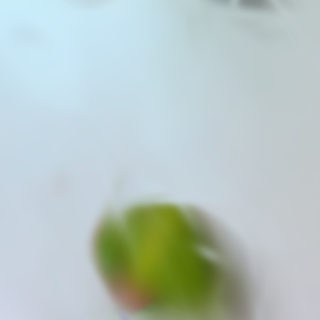} & \includegraphics[width=0.118\linewidth]{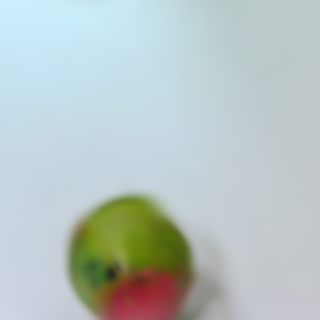} & \includegraphics[width=0.118\linewidth]{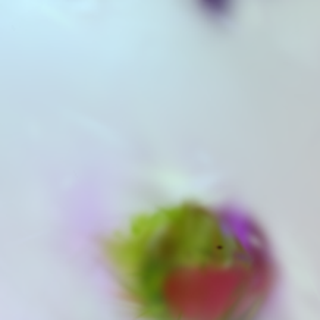} & \includegraphics[width=0.118\linewidth]{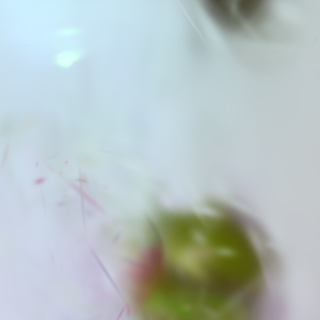} & \includegraphics[width=0.118\linewidth]{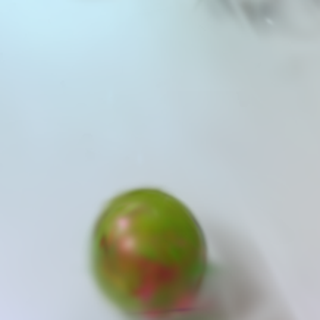} & \includegraphics[width=0.118\linewidth]{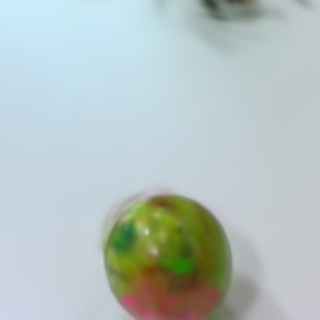} \\
 & \tiny mask LPIPS & \tiny 0.197\,{\fontsize{4}{4}\selectfont(18.2\,dB)} & \tiny 0.249\,{\fontsize{4}{4}\selectfont(14.2\,dB)} & \tiny 0.256\,{\fontsize{4}{4}\selectfont(17.6\,dB)} & \tiny 0.301\,{\fontsize{4}{4}\selectfont(16.0\,dB)} & \tiny 0.196\,{\fontsize{4}{4}\selectfont(16.9\,dB)} & \tiny \bfseries 0.104\,{\fontsize{4}{4}\selectfont(20.4\,dB)} \\[2pt]
\rotatebox{90}{\parbox{0.118\linewidth}{\centering\tiny Drop toys\\ cam.\ 2, frame 1953\\ 100\,ms to RGB}} & \includegraphics[width=0.118\linewidth]{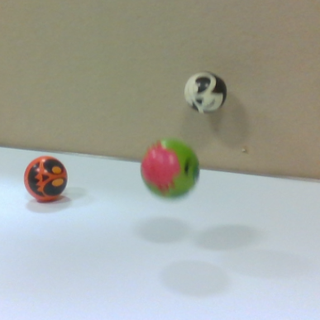} & \includegraphics[width=0.118\linewidth]{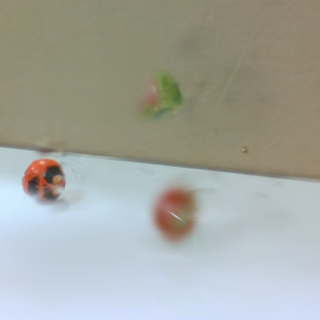} & \includegraphics[width=0.118\linewidth]{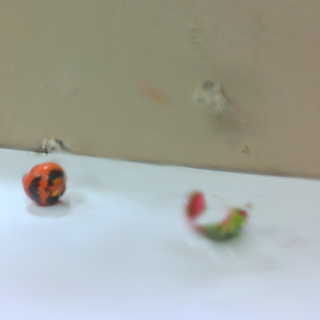} & \includegraphics[width=0.118\linewidth]{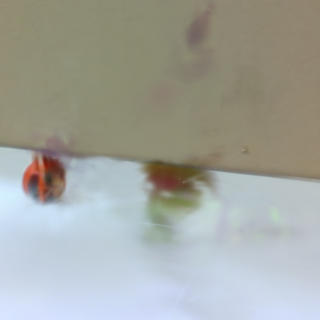} & \includegraphics[width=0.118\linewidth]{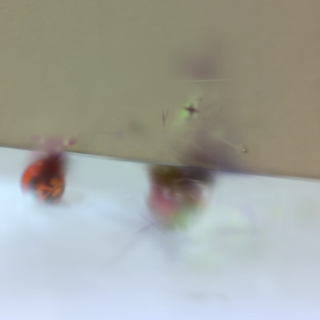} & \includegraphics[width=0.118\linewidth]{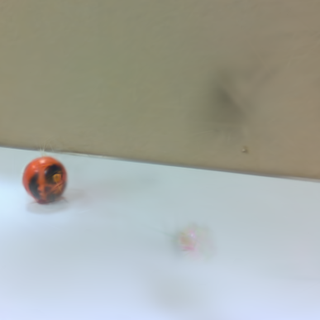} & \includegraphics[width=0.118\linewidth]{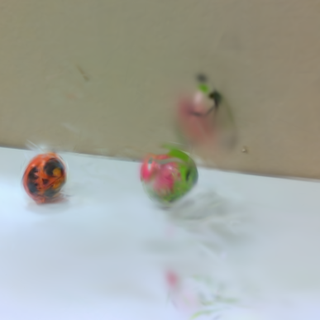} \\
 & \tiny mask LPIPS & \tiny 0.206\,{\fontsize{4}{4}\selectfont(18.6\,dB)} & \tiny 0.225\,{\fontsize{4}{4}\selectfont(18.0\,dB)} & \tiny 0.198\,{\fontsize{4}{4}\selectfont(21.2\,dB)} & \tiny 0.210\,{\fontsize{4}{4}\selectfont(20.4\,dB)} & \tiny 0.178\,{\fontsize{4}{4}\selectfont(20.2\,dB)} & \tiny \bfseries 0.110\,{\fontsize{4}{4}\selectfont(23.4\,dB)} \\[2pt]
\end{tabular}

  \caption{\textbf{Selected low-LPIPS frames, multiview rig} (runs of \cref{tab:rig}, final
  iteration). Rule as in \cref{fig:lpips_mono}, over the test frames of all four cameras; every chosen frame was checked
  to show the clip's subject. $^{\ddagger}$As in \cref{tab:rig}: non-finite-step guard active (Event-4DGS on every clip;
  E-D3DGS on both Plant clips). Heads are blurred, with the same region in every panel of a row.}
  \label{fig:lpips_rig}
\end{figure*}

\begin{figure*}[tbp]
  \centering
\setlength{\tabcolsep}{0.6pt}\renewcommand{\arraystretch}{0.5}
\begin{tabular}{@{}c@{\hspace{2pt}}ccccccc@{}}
 & \scriptsize Ground truth & \scriptsize Def3DGS (RGB) & \scriptsize 4D-GS (RGB) & \scriptsize Event-4DGS$^{\ddagger}$ & \scriptsize E-D3DGS & \scriptsize EdMCGS & \scriptsize \textbf{\method} \\[2pt]
\rotatebox{90}{\parbox{0.118\linewidth}{\centering\tiny Plant, coloured light\\ cam.\ 4, frame 2006\\ 200\,ms to RGB}} & \includegraphics[width=0.118\linewidth]{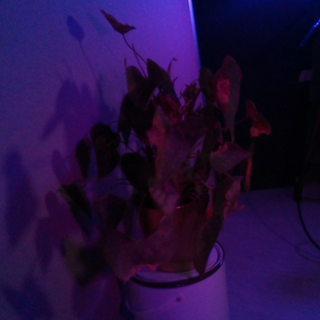} & \includegraphics[width=0.118\linewidth]{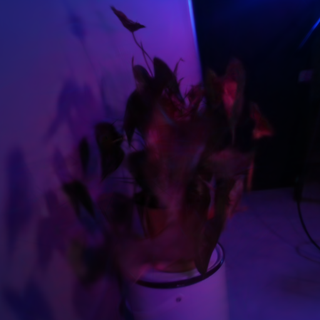} & \includegraphics[width=0.118\linewidth]{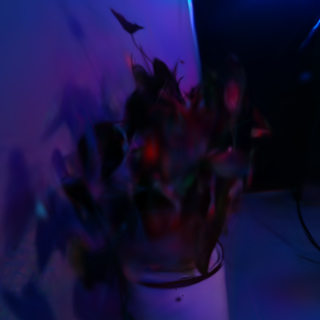} & \includegraphics[width=0.118\linewidth]{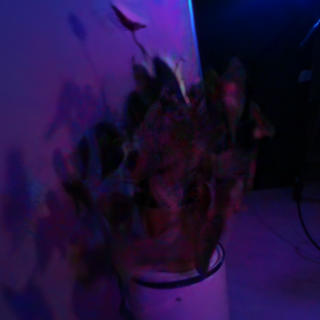} & \includegraphics[width=0.118\linewidth]{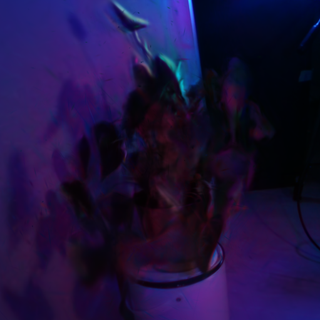} & \includegraphics[width=0.118\linewidth]{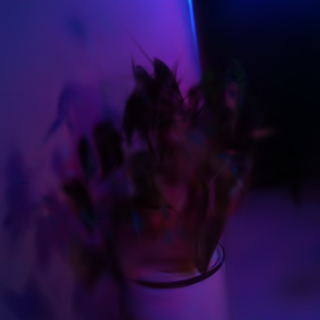} & \includegraphics[width=0.118\linewidth]{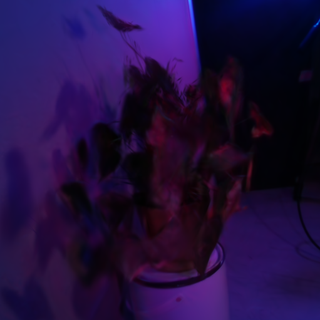} \\
 & \tiny mask LPIPS & \tiny 0.145\,{\fontsize{4}{4}\selectfont(25.9\,dB)} & \tiny 0.197\,{\fontsize{4}{4}\selectfont(23.8\,dB)} & \tiny 0.176\,{\fontsize{4}{4}\selectfont(25.2\,dB)} & \tiny 0.171$^{\ddagger}$\,{\fontsize{4}{4}\selectfont(23.8\,dB)} & \tiny 0.232\,{\fontsize{4}{4}\selectfont(26.0\,dB)} & \tiny \bfseries 0.109\,{\fontsize{4}{4}\selectfont(30.2\,dB)} \\[2pt]
\rotatebox{90}{\parbox{0.118\linewidth}{\centering\tiny Plant, coloured light\\ cam.\ 4, frame 1937\\ 100\,ms to RGB}} & \includegraphics[width=0.118\linewidth]{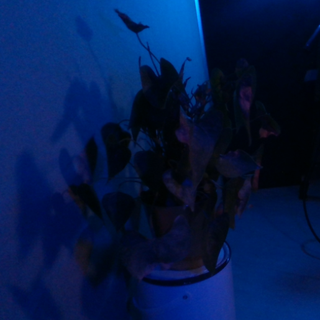} & \includegraphics[width=0.118\linewidth]{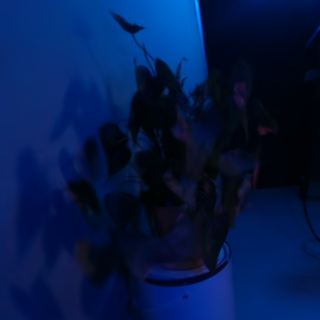} & \includegraphics[width=0.118\linewidth]{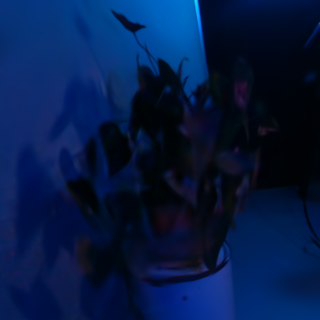} & \includegraphics[width=0.118\linewidth]{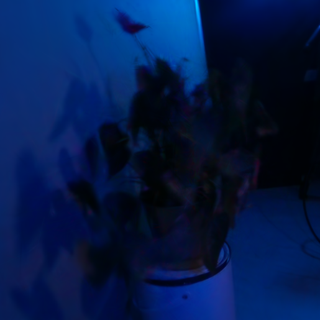} & \includegraphics[width=0.118\linewidth]{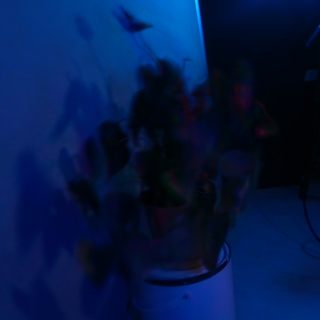} & \includegraphics[width=0.118\linewidth]{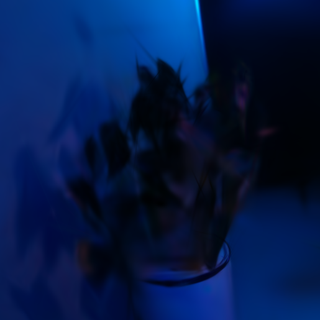} & \includegraphics[width=0.118\linewidth]{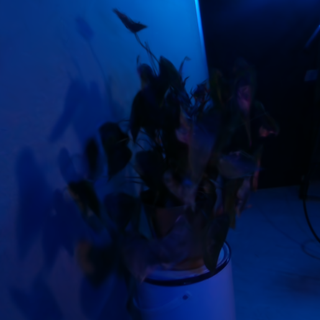} \\
 & \tiny mask LPIPS & \tiny 0.076\,{\fontsize{4}{4}\selectfont(29.7\,dB)} & \tiny 0.113\,{\fontsize{4}{4}\selectfont(29.6\,dB)} & \tiny 0.096\,{\fontsize{4}{4}\selectfont(30.8\,dB)} & \tiny 0.098$^{\ddagger}$\,{\fontsize{4}{4}\selectfont(31.1\,dB)} & \tiny 0.200\,{\fontsize{4}{4}\selectfont(30.2\,dB)} & \tiny \bfseries 0.057\,{\fontsize{4}{4}\selectfont(34.7\,dB)} \\[2pt]
\rotatebox{90}{\parbox{0.118\linewidth}{\centering\tiny Plant, white light\\ cam.\ 1, frame 604\\ 200\,ms to RGB}} & \includegraphics[width=0.118\linewidth]{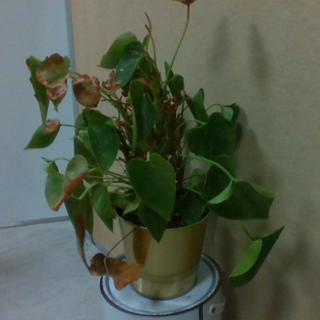} & \includegraphics[width=0.118\linewidth]{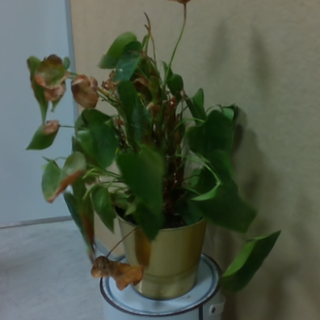} & \includegraphics[width=0.118\linewidth]{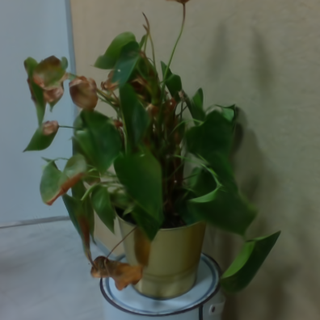} & \includegraphics[width=0.118\linewidth]{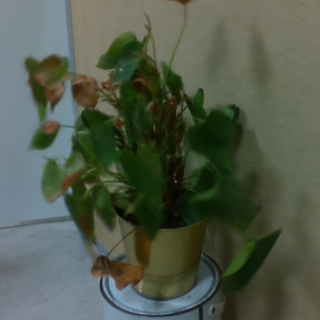} & \includegraphics[width=0.118\linewidth]{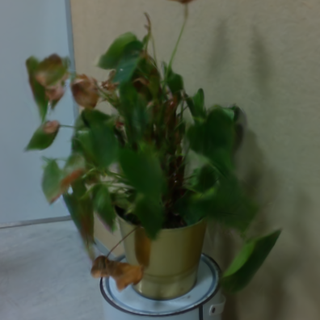} & \includegraphics[width=0.118\linewidth]{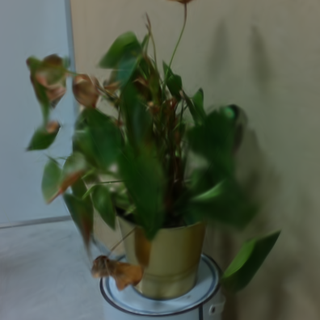} & \includegraphics[width=0.118\linewidth]{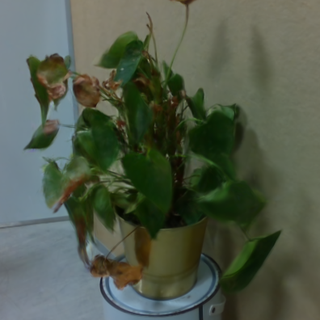} \\
 & \tiny mask LPIPS & \tiny 0.117\,{\fontsize{4}{4}\selectfont(24.0\,dB)} & \tiny 0.128\,{\fontsize{4}{4}\selectfont(23.0\,dB)} & \tiny 0.156\,{\fontsize{4}{4}\selectfont(24.8\,dB)} & \tiny 0.151$^{\ddagger}$\,{\fontsize{4}{4}\selectfont(24.9\,dB)} & \tiny 0.171\,{\fontsize{4}{4}\selectfont(24.5\,dB)} & \tiny \bfseries 0.088\,{\fontsize{4}{4}\selectfont(27.1\,dB)} \\[2pt]
\rotatebox{90}{\parbox{0.118\linewidth}{\centering\tiny Plant, white light\\ cam.\ 1, frame 640\\ 200\,ms to RGB}} & \includegraphics[width=0.118\linewidth]{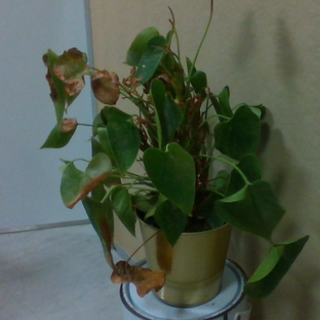} & \includegraphics[width=0.118\linewidth]{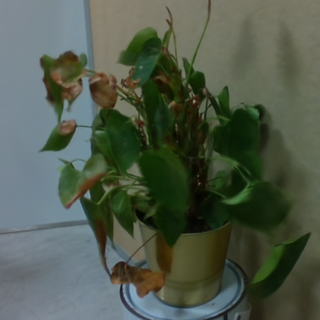} & \includegraphics[width=0.118\linewidth]{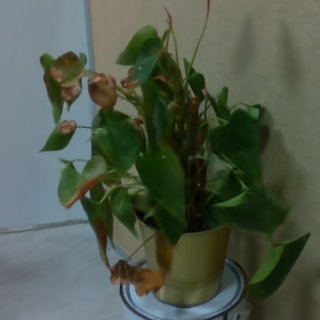} & \includegraphics[width=0.118\linewidth]{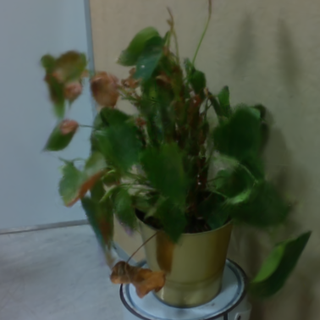} & \includegraphics[width=0.118\linewidth]{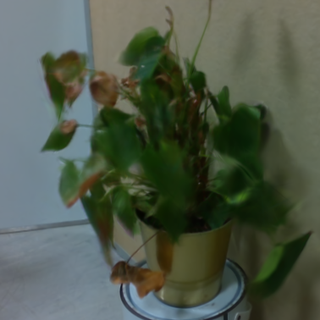} & \includegraphics[width=0.118\linewidth]{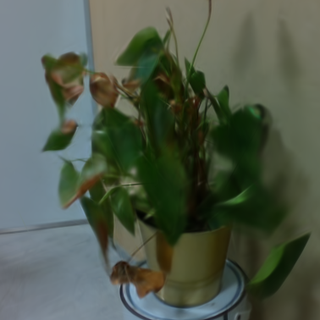} & \includegraphics[width=0.118\linewidth]{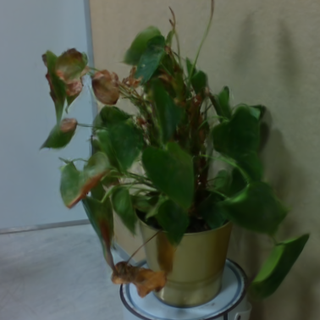} \\
 & \tiny mask LPIPS & \tiny 0.093\,{\fontsize{4}{4}\selectfont(23.5\,dB)} & \tiny 0.107\,{\fontsize{4}{4}\selectfont(23.3\,dB)} & \tiny 0.130\,{\fontsize{4}{4}\selectfont(26.2\,dB)} & \tiny 0.134$^{\ddagger}$\,{\fontsize{4}{4}\selectfont(26.6\,dB)} & \tiny 0.143\,{\fontsize{4}{4}\selectfont(24.5\,dB)} & \tiny \bfseries 0.066\,{\fontsize{4}{4}\selectfont(29.9\,dB)} \\[2pt]
\rotatebox{90}{\parbox{0.118\linewidth}{\centering\tiny Fan blades\\ cam.\ 3, frame 490\\ 200\,ms to RGB}} & \includegraphics[width=0.118\linewidth]{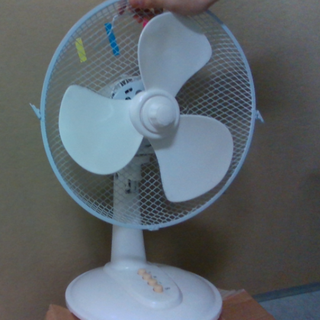} & \includegraphics[width=0.118\linewidth]{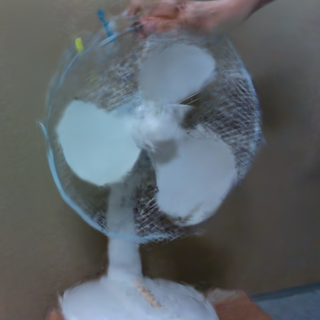} & \includegraphics[width=0.118\linewidth]{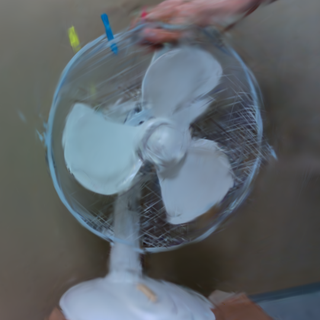} & \includegraphics[width=0.118\linewidth]{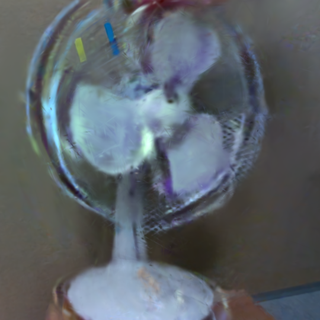} & \includegraphics[width=0.118\linewidth]{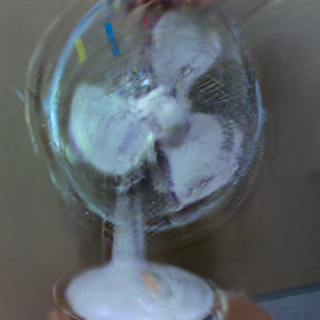} & \includegraphics[width=0.118\linewidth]{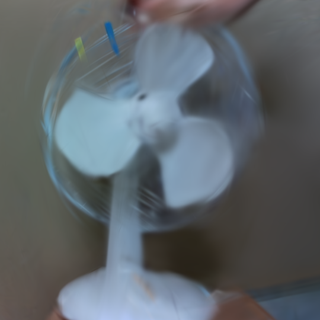} & \includegraphics[width=0.118\linewidth]{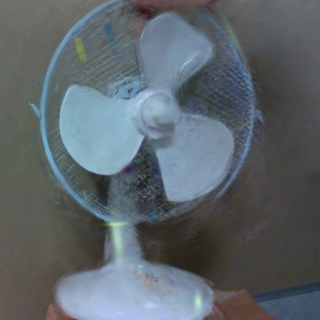} \\
 & \tiny mask LPIPS & \tiny 0.328\,{\fontsize{4}{4}\selectfont(18.0\,dB)} & \tiny 0.367\,{\fontsize{4}{4}\selectfont(16.8\,dB)} & \tiny 0.324\,{\fontsize{4}{4}\selectfont(19.0\,dB)} & \tiny 0.314\,{\fontsize{4}{4}\selectfont(20.1\,dB)} & \tiny 0.333\,{\fontsize{4}{4}\selectfont(21.6\,dB)} & \tiny \bfseries 0.175\,{\fontsize{4}{4}\selectfont(24.2\,dB)} \\[2pt]
\rotatebox{90}{\parbox{0.118\linewidth}{\centering\tiny Fan blades\\ cam.\ 2, frame 607\\ 100\,ms to RGB}} & \includegraphics[width=0.118\linewidth]{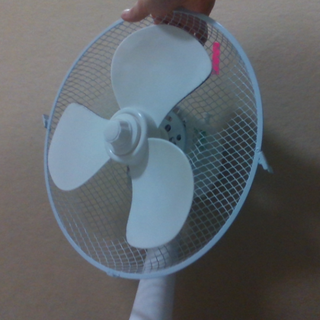} & \includegraphics[width=0.118\linewidth]{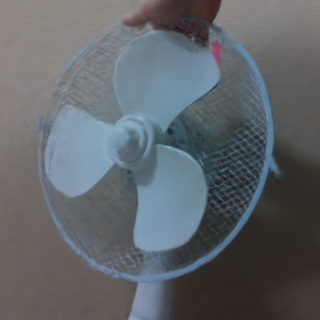} & \includegraphics[width=0.118\linewidth]{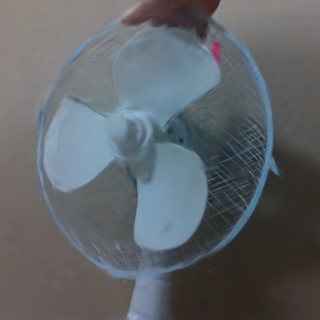} & \includegraphics[width=0.118\linewidth]{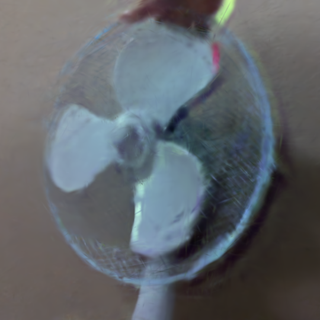} & \includegraphics[width=0.118\linewidth]{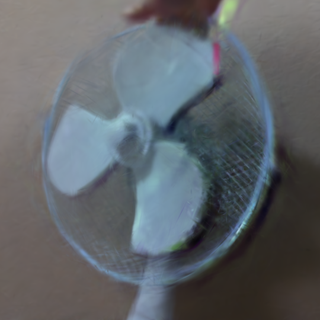} & \includegraphics[width=0.118\linewidth]{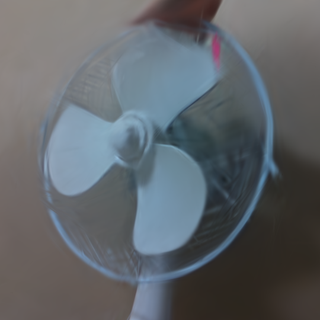} & \includegraphics[width=0.118\linewidth]{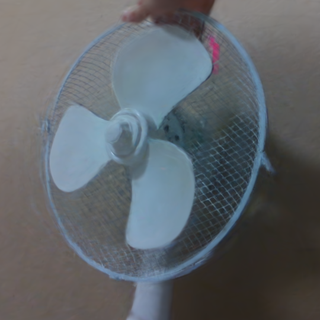} \\
 & \tiny mask LPIPS & \tiny 0.224\,{\fontsize{4}{4}\selectfont(20.2\,dB)} & \tiny 0.226\,{\fontsize{4}{4}\selectfont(20.8\,dB)} & \tiny 0.301\,{\fontsize{4}{4}\selectfont(20.6\,dB)} & \tiny 0.287\,{\fontsize{4}{4}\selectfont(21.1\,dB)} & \tiny 0.278\,{\fontsize{4}{4}\selectfont(20.6\,dB)} & \tiny \bfseries 0.104\,{\fontsize{4}{4}\selectfont(26.5\,dB)} \\[2pt]
\end{tabular}

  \caption{\textbf{\Cref{fig:lpips_rig}, continued.}}
  \label{fig:lpips_rig_b}
\end{figure*}

\begin{figure}[tbp]
  \centering
\setlength{\tabcolsep}{0.6pt}\renewcommand{\arraystretch}{0.5}
\begin{tabular}{@{}c@{\hspace{2pt}}cccc@{}}
 & \scriptsize Ground truth & \scriptsize \method, RGB only & \scriptsize 4D-GS (RGB) & \scriptsize \textbf{\method} \\[2pt]
\rotatebox{90}{\parbox{0.190\linewidth}{\centering\tiny Bird\\ frame 148\\ 200\,ms to RGB}} & \includegraphics[width=0.190\linewidth]{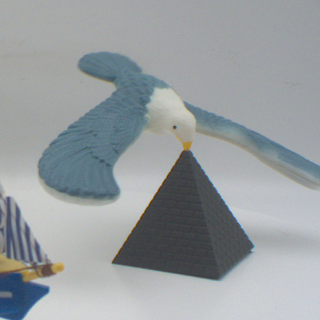} & \includegraphics[width=0.190\linewidth]{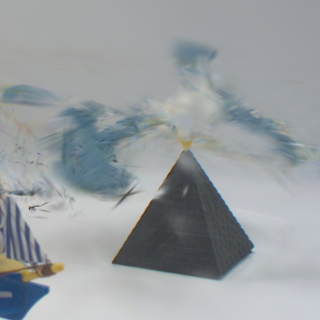} & \includegraphics[width=0.190\linewidth]{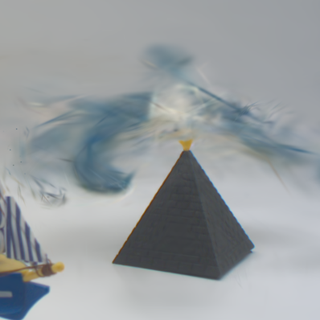} & \includegraphics[width=0.190\linewidth]{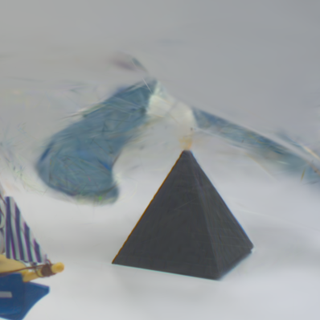} \\
 & \parbox[b][0.190\linewidth][c]{0.190\linewidth}{\centering\tiny error $|\hat I-I|$\\[1pt]\includegraphics[width=0.8\linewidth,height=4pt]{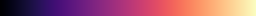}\\0\hfill0.22} & \includegraphics[width=0.190\linewidth]{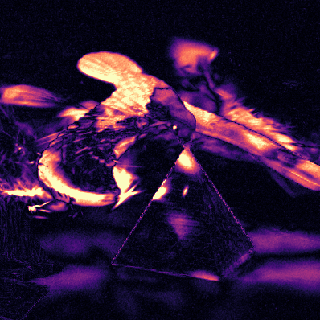} & \includegraphics[width=0.190\linewidth]{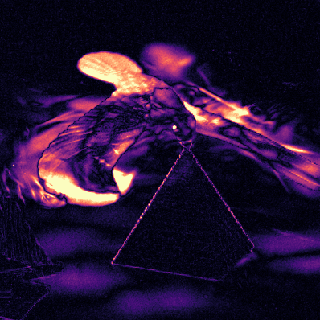} & \includegraphics[width=0.190\linewidth]{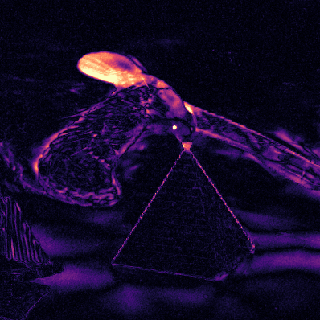} \\
 & \tiny mask LPIPS & \tiny 0.317 & \tiny 0.290 & \tiny \bfseries 0.161 \\[3pt]
\rotatebox{90}{\parbox{0.190\linewidth}{\centering\tiny Excavator\\ frame 67\\ 150\,ms to RGB}} & \includegraphics[width=0.190\linewidth]{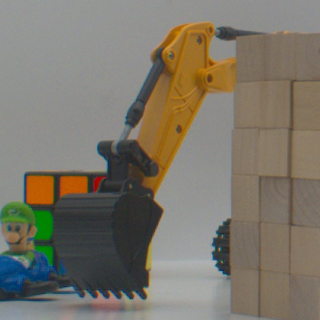} & \includegraphics[width=0.190\linewidth]{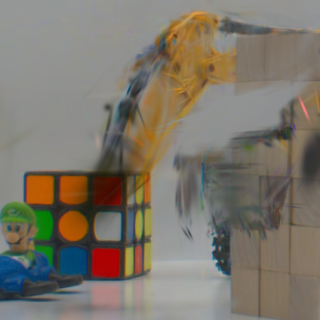} & \includegraphics[width=0.190\linewidth]{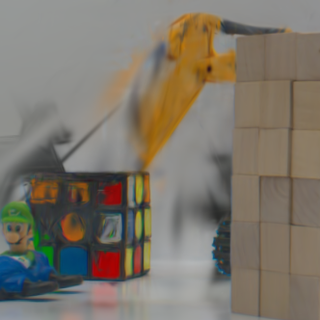} & \includegraphics[width=0.190\linewidth]{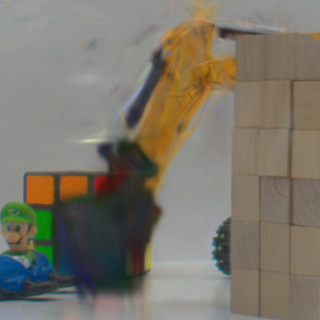} \\
 & \parbox[b][0.190\linewidth][c]{0.190\linewidth}{\centering\tiny error $|\hat I-I|$\\[1pt]\includegraphics[width=0.8\linewidth,height=4pt]{figures/midgap_rgb_events/colorbar.png}\\0\hfill0.33} & \includegraphics[width=0.190\linewidth]{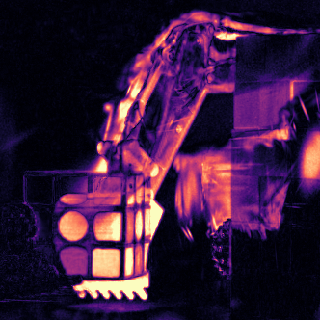} & \includegraphics[width=0.190\linewidth]{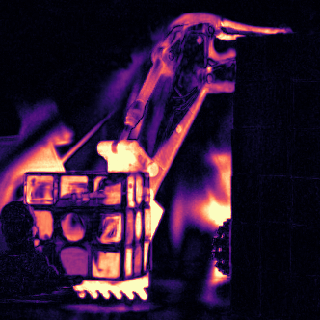} & \includegraphics[width=0.190\linewidth]{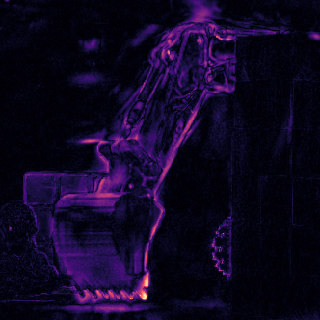} \\
 & \tiny mask LPIPS & \tiny 0.305 & \tiny 0.220 & \tiny \bfseries 0.118 \\[3pt]
\rotatebox{90}{\parbox{0.190\linewidth}{\centering\tiny Jeep\\ frame 43\\ 150\,ms to RGB}} & \includegraphics[width=0.190\linewidth]{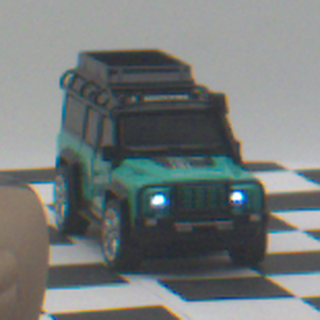} & \includegraphics[width=0.190\linewidth]{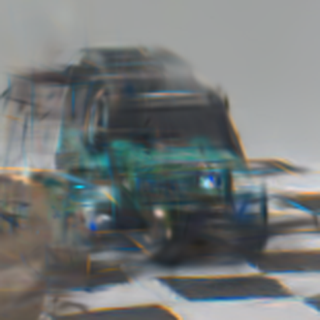} & \includegraphics[width=0.190\linewidth]{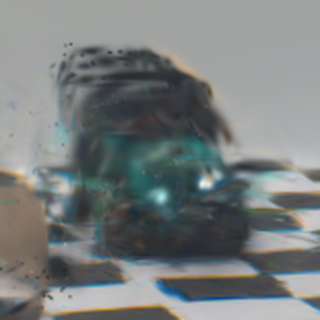} & \includegraphics[width=0.190\linewidth]{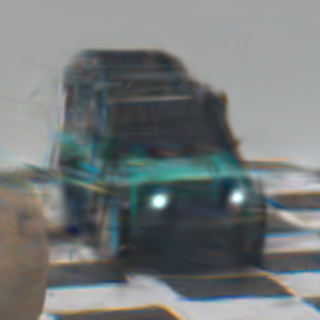} \\
 & \parbox[b][0.190\linewidth][c]{0.190\linewidth}{\centering\tiny error $|\hat I-I|$\\[1pt]\includegraphics[width=0.8\linewidth,height=4pt]{figures/midgap_rgb_events/colorbar.png}\\0\hfill0.37} & \includegraphics[width=0.190\linewidth]{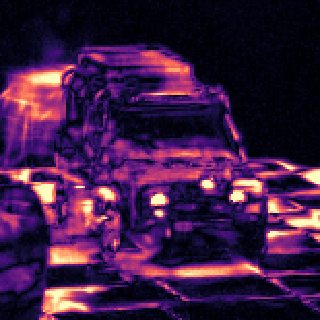} & \includegraphics[width=0.190\linewidth]{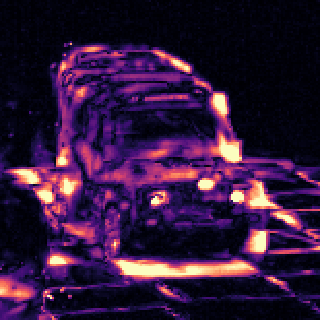} & \includegraphics[width=0.190\linewidth]{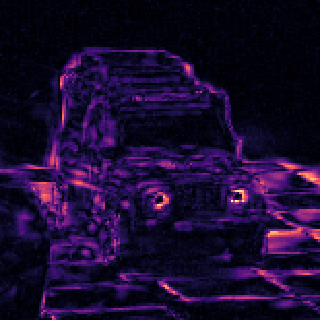} \\
 & \tiny mask LPIPS & \tiny 0.255 & \tiny 0.262 & \tiny \bfseries 0.139 \\[3pt]
\rotatebox{90}{\parbox{0.190\linewidth}{\centering\tiny Sunflower\\ frame 291\\ 150\,ms to RGB}} & \includegraphics[width=0.190\linewidth]{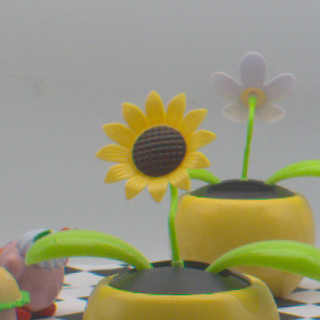} & \includegraphics[width=0.190\linewidth]{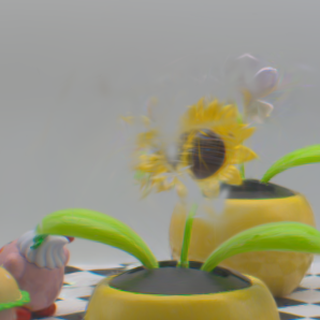} & \includegraphics[width=0.190\linewidth]{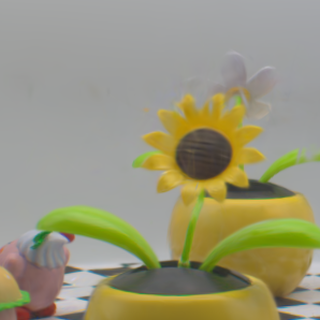} & \includegraphics[width=0.190\linewidth]{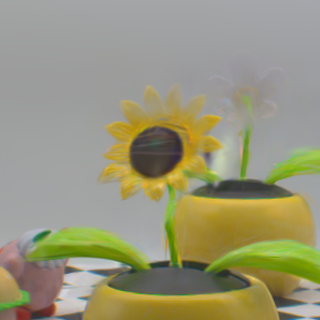} \\
 & \parbox[b][0.190\linewidth][c]{0.190\linewidth}{\centering\tiny error $|\hat I-I|$\\[1pt]\includegraphics[width=0.8\linewidth,height=4pt]{figures/midgap_rgb_events/colorbar.png}\\0\hfill0.34} & \includegraphics[width=0.190\linewidth]{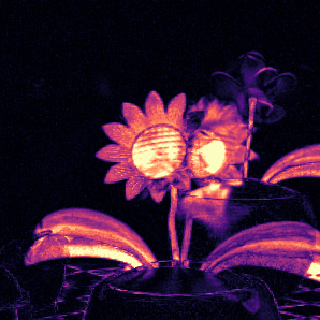} & \includegraphics[width=0.190\linewidth]{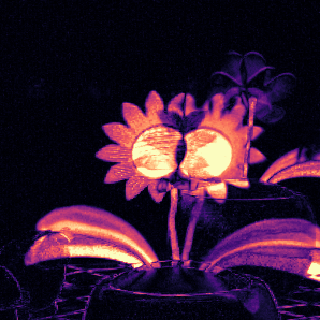} & \includegraphics[width=0.190\linewidth]{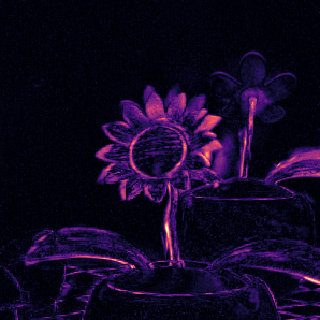} \\
 & \tiny mask LPIPS & \tiny 0.287 & \tiny 0.299 & \tiny \bfseries 0.105 \\[3pt]
\end{tabular}

  \caption{\textbf{What events add between RGB frames} (2.5\,fps RGB, strict protocol; final configuration, final
  iteration). Columns: ground truth; our model trained on RGB alone (the RGB-only row of \cref{tab:main_scenes});
  4D-GS, the baseline with the lowest moving-object LPIPS in \cref{tab:main_scenes} on all four scenes; \method. Frames:
  the test frames at least 100\,ms from the nearest RGB frame (distance in the row label) whose object mask
  covers at least 1\,\% of the image, choosing the
  one that maximises \method's smaller moving-object LPIPS margin over the other two, among frames where \method\ also
  has the lowest full-frame LPIPS. Second row of each scene: per-pixel error $|\hat I-I|$ (mean over RGB), same colour
  scale within a row (0 to the row's 99th percentile, printed under the colour bar). Numbers: moving-object LPIPS.}
  \label{fig:qual_scenes}
\end{figure}

\subsection{Extended quantitative tables}

\Cref{tab:fps,tab:routes_full} provide the complete frame-rate and
event-gradient-route results underlying the summary plots. The RGB-only
model in the frame-rate table is not a matched ablation; the corresponding
matched controls appear in \cref{tab:rgbmatched}.

\begin{table*}[h]
  \centering
  \caption{\textbf{Frame-rate sweep} (strict protocol), for \cref{fig:fps}. Ours: the rows of \cref{tab:main_scenes}
  (2.5\,fps) and \cref{tab:main_d} (1.25\,fps); at 5\,fps the configuration of \cref{tab:main_scenes} (RTX 3090).
  RGB only: the RGB-only model of \cref{tab:main} (not a matched control; see \cref{tab:rgbmatched}). At 5\,fps
  Ours is ahead of the official E-D3DGS on all six metrics on \val{rv@fps5@all6_n} of 4 scenes; the RGB-only
  model is better on \val{rv@fps5@rgb_better}. Dashes in the ERF-GS rows indicate runs that diverged to NaN.}
  \label{tab:fps}
  \resizebox{\linewidth}{!}{%
\begin{tabular}{l|cccccc|cccccc|cccccc}
\toprule
 & \multicolumn{6}{c|}{5 fps (B)} & \multicolumn{6}{c|}{2.5 fps (C)} & \multicolumn{6}{c}{1.25 fps (D)} \\
Method & SSIM$\uparrow$ & LPIPS$\downarrow$ & Obj.\,SSIM$\uparrow$ & Obj.\,LPIPS$\downarrow$ & PSNR$\uparrow$ & Obj.\,PSNR$\uparrow$ & SSIM$\uparrow$ & LPIPS$\downarrow$ & Obj.\,SSIM$\uparrow$ & Obj.\,LPIPS$\downarrow$ & PSNR$\uparrow$ & Obj.\,PSNR$\uparrow$ & SSIM$\uparrow$ & LPIPS$\downarrow$ & Obj.\,SSIM$\uparrow$ & Obj.\,LPIPS$\downarrow$ & PSNR$\uparrow$ & Obj.\,PSNR$\uparrow$ \\
\midrule
\multicolumn{19}{l}{\textit{Bird}} \\
RGB only (\cref{tab:main}) & \ms{0.907}{0.001} & \ms{0.053}{0.001} & \ms{0.757}{0.002} & \ms{0.119}{0.004} & \ms{32.96}{0.24} & \ms{25.49}{0.24} & \ms{0.886}{0.001} & \ms{0.084}{0.002} & \ms{0.682}{0.003} & \ms{0.185}{0.004} & \ms{28.52}{0.24} & \ms{21.58}{0.15} & \ms{0.836}{0.003} & \ms{0.162}{0.005} & \ms{0.612}{0.005} & \ms{0.287}{0.002} & \ms{23.08}{0.23} & \ms{18.53}{0.12} \\
E-D3DGS (official) & \ms{0.904}{0.000} & \ms{0.071}{0.002} & \ms{0.771}{0.002} & \ms{0.175}{0.007} & \ms{33.38}{0.13} & \ms{26.52}{0.19} & \ms{0.893}{0.001} & \ms{0.082}{0.005} & \ms{0.733}{0.006} & \ms{0.199}{0.013} & \ms{31.20}{0.52} & \ms{24.19}{0.63} & \mo{0.875}\lowseed{1} & \mo{0.101}\lowseed{1} & \mo{0.704}\lowseed{1} & \mo{0.228}\lowseed{1} & \mo{29.36}\lowseed{1} & \mo{23.03}\lowseed{1} \\
ERF-GS (official) & \mo{0.902}\lowseed{1} & \mo{0.065}\lowseed{1} & \mo{0.777}\lowseed{1} & \mo{0.148}\lowseed{1} & \mo{33.19}\lowseed{1} & \mo{26.77}\lowseed{1} & -- & -- & -- & -- & -- & -- & -- & -- & -- & -- & -- & -- \\
\textbf{Ours} & \best{\mo{0.911}}\lowseed{1} & \best{\mo{0.048}}\lowseed{1} & \best{\mo{0.803}}\lowseed{1} & \best{\mo{0.100}}\lowseed{1} & \best{\mo{34.97}}\lowseed{1} & \best{\mo{28.64}}\lowseed{1} & \best{\ms{0.900}{0.000}} & \best{\ms{0.055}{0.002}} & \best{\ms{0.746}{0.002}} & \best{\ms{0.120}{0.002}} & \best{\ms{33.11}{0.08}} & \best{\ms{26.22}{0.08}} & \best{\ms{0.887}{0.000}} & \best{\ms{0.065}{0.001}} & \best{\ms{0.715}{0.002}} & \best{\ms{0.158}{0.001}} & \best{\ms{31.29}{0.09}} & \best{\ms{24.44}{0.11}} \\
\midrule
\multicolumn{19}{l}{\textit{Excavator}} \\
RGB only (\cref{tab:main}) & \ms{0.934}{0.001} & \best{\ms{0.052}{0.002}} & \ms{0.839}{0.002} & \best{\ms{0.066}{0.002}} & \ms{32.60}{0.18} & \ms{27.29}{0.10} & \ms{0.913}{0.003} & \ms{0.075}{0.008} & \ms{0.771}{0.004} & \ms{0.107}{0.007} & \ms{28.21}{0.50} & \ms{22.80}{0.25} & \ms{0.860}{0.004} & \ms{0.169}{0.014} & \ms{0.659}{0.008} & \ms{0.234}{0.019} & \ms{22.36}{0.43} & \ms{17.42}{0.51} \\
E-D3DGS (official) & \ms{0.927}{0.001} & \ms{0.083}{0.001} & \ms{0.825}{0.002} & \ms{0.125}{0.002} & \ms{32.60}{0.15} & \ms{27.60}{0.11} & \ms{0.911}{0.004} & \ms{0.108}{0.011} & \ms{0.784}{0.011} & \ms{0.158}{0.015} & \ms{30.18}{0.77} & \ms{25.32}{0.83} & \mo{0.881}\lowseed{1} & \mo{0.143}\lowseed{1} & \mo{0.723}\lowseed{1} & \mo{0.202}\lowseed{1} & \mo{27.41}\lowseed{1} & \mo{22.62}\lowseed{1} \\
ERF-GS (official) & \mo{0.924}\lowseed{1} & \mo{0.085}\lowseed{1} & \mo{0.820}\lowseed{1} & \mo{0.126}\lowseed{1} & \mo{32.56}\lowseed{1} & \mo{27.57}\lowseed{1} & \mo{0.893}\lowseed{1} & \mo{0.122}\lowseed{1} & \mo{0.756}\lowseed{1} & \mo{0.171}\lowseed{1} & \mo{29.03}\lowseed{1} & \mo{24.78}\lowseed{1} & \mo{0.847}\lowseed{1} & \mo{0.178}\lowseed{1} & \mo{0.670}\lowseed{1} & \mo{0.245}\lowseed{1} & \mo{25.87}\lowseed{1} & \mo{21.94}\lowseed{1} \\
\textbf{Ours} & \best{\mo{0.937}}\lowseed{1} & \mo{0.055}\lowseed{1} & \best{\mo{0.857}}\lowseed{1} & \mo{0.074}\lowseed{1} & \best{\mo{34.20}}\lowseed{1} & \best{\mo{29.16}}\lowseed{1} & \best{\ms{0.924}{0.002}} & \best{\ms{0.068}{0.006}} & \best{\ms{0.815}{0.005}} & \best{\ms{0.098}{0.006}} & \best{\ms{32.12}{0.38}} & \best{\ms{26.89}{0.26}} & \best{\ms{0.904}{0.001}} & \best{\ms{0.088}{0.002}} & \best{\ms{0.771}{0.002}} & \best{\ms{0.130}{0.004}} & \best{\ms{30.17}{0.17}} & \best{\ms{25.02}{0.06}} \\
\midrule
\multicolumn{19}{l}{\textit{Jeep}} \\
RGB only (\cref{tab:main}) & \ms{0.902}{0.001} & \best{\ms{0.038}{0.001}} & \ms{0.807}{0.001} & \best{\ms{0.067}{0.002}} & \ms{32.46}{0.17} & \ms{27.43}{0.06} & \ms{0.875}{0.002} & \ms{0.062}{0.003} & \ms{0.700}{0.006} & \ms{0.124}{0.005} & \ms{28.68}{0.29} & \ms{23.12}{0.15} & \ms{0.810}{0.002} & \ms{0.135}{0.002} & \ms{0.489}{0.012} & \ms{0.276}{0.007} & \ms{22.53}{0.10} & \ms{17.13}{0.18} \\
E-D3DGS (official) & \ms{0.895}{0.000} & \ms{0.055}{0.000} & \ms{0.778}{0.001} & \ms{0.135}{0.002} & \ms{32.04}{0.01} & \ms{26.92}{0.05} & \ms{0.881}{0.001} & \ms{0.063}{0.001} & \ms{0.731}{0.004} & \ms{0.151}{0.003} & \ms{30.68}{0.06} & \ms{25.50}{0.08} & \mo{0.843}\lowseed{1} & \mo{0.099}\lowseed{1} & \mo{0.635}\lowseed{1} & \mo{0.227}\lowseed{1} & \mo{27.42}\lowseed{1} & \mo{22.71}\lowseed{1} \\
ERF-GS (official) & -- & -- & -- & -- & -- & -- & \mo{0.854}\lowseed{1} & \mo{0.087}\lowseed{1} & \mo{0.672}\lowseed{1} & \mo{0.193}\lowseed{1} & \mo{27.65}\lowseed{1} & \mo{22.79}\lowseed{1} & \mo{0.806}\lowseed{1} & \mo{0.127}\lowseed{1} & \mo{0.561}\lowseed{1} & \mo{0.260}\lowseed{1} & \mo{24.44}\lowseed{1} & \mo{20.13}\lowseed{1} \\
\textbf{Ours} & \best{\mo{0.903}}\lowseed{1} & \mo{0.039}\lowseed{1} & \best{\mo{0.813}}\lowseed{1} & \mo{0.078}\lowseed{1} & \best{\mo{32.89}}\lowseed{1} & \best{\mo{27.98}}\lowseed{1} & \best{\ms{0.892}{0.000}} & \best{\ms{0.045}{0.001}} & \best{\ms{0.770}{0.002}} & \best{\ms{0.091}{0.002}} & \best{\ms{31.75}{0.05}} & \best{\ms{26.50}{0.11}} & \best{\ms{0.865}{0.001}} & \best{\ms{0.057}{0.002}} & \best{\ms{0.676}{0.010}} & \best{\ms{0.135}{0.003}} & \best{\ms{29.43}{0.05}} & \best{\ms{23.99}{0.16}} \\
\midrule
\multicolumn{19}{l}{\textit{Sunflower}} \\
RGB only (\cref{tab:main}) & \ms{0.899}{0.000} & \ms{0.034}{0.001} & \ms{0.765}{0.003} & \ms{0.047}{0.002} & \ms{30.72}{0.12} & \ms{24.28}{0.20} & \ms{0.882}{0.000} & \ms{0.062}{0.002} & \ms{0.664}{0.001} & \ms{0.123}{0.005} & \ms{27.41}{0.05} & \ms{19.57}{0.05} & \ms{0.852}{0.003} & \ms{0.126}{0.007} & \ms{0.617}{0.003} & \ms{0.247}{0.009} & \ms{24.52}{0.27} & \ms{17.51}{0.11} \\
E-D3DGS (official) & \ms{0.886}{0.000} & \ms{0.090}{0.002} & \ms{0.700}{0.002} & \ms{0.170}{0.002} & \ms{28.08}{0.10} & \ms{20.43}{0.13} & \ms{0.875}{0.001} & \ms{0.111}{0.002} & \ms{0.677}{0.003} & \ms{0.202}{0.003} & \ms{27.02}{0.04} & \ms{19.77}{0.11} & \mo{0.852}\lowseed{1} & \mo{0.126}\lowseed{1} & \mo{0.653}\lowseed{1} & \mo{0.223}\lowseed{1} & \mo{25.72}\lowseed{1} & \mo{19.24}\lowseed{1} \\
ERF-GS (official) & \mo{0.895}\lowseed{1} & \mo{0.051}\lowseed{1} & \mo{0.807}\lowseed{1} & \mo{0.055}\lowseed{1} & \mo{30.83}\lowseed{1} & \mo{26.30}\lowseed{1} & -- & -- & -- & -- & -- & -- & -- & -- & -- & -- & -- & -- \\
\textbf{Ours} & \best{\mo{0.906}}\lowseed{1} & \best{\mo{0.032}}\lowseed{1} & \best{\mo{0.832}}\lowseed{1} & \best{\mo{0.036}}\lowseed{1} & \best{\mo{32.23}}\lowseed{1} & \best{\mo{27.85}}\lowseed{1} & \best{\ms{0.897}{0.000}} & \best{\ms{0.041}{0.001}} & \best{\ms{0.783}{0.004}} & \best{\ms{0.063}{0.004}} & \best{\ms{30.72}{0.03}} & \best{\ms{24.87}{0.10}} & \best{\ms{0.874}{0.000}} & \best{\ms{0.059}{0.001}} & \best{\ms{0.705}{0.001}} & \best{\ms{0.123}{0.001}} & \best{\ms{28.28}{0.02}} & \best{\ms{21.27}{0.02}} \\
\bottomrule
\end{tabular}%
}

\end{table*}

\begin{table*}[h]
  \centering
  \caption{\textbf{Route ablation, all numbers} for \cref{fig:routes}. Control: absolute PSNR; other columns: paired
  change against the control of the same cell and initialisation. Mid: mid-gap frames.}
  \label{tab:routes_full}
  \small
  \resizebox{\linewidth}{!}{%
\begin{tabular}{l|cccc|cccc|cccc|cccc|cccc}
\toprule
 & \multicolumn{4}{c|}{control} & \multicolumn{4}{c|}{$-$motion} & \multicolumn{4}{c|}{$-$colour} & \multicolumn{4}{c|}{$-$time-local} & \multicolumn{4}{c}{$+$sensor} \\
Cell & Full & Obj. & Mid & Mid obj. & Full & Obj. & Mid & Mid obj. & Full & Obj. & Mid & Mid obj. & Full & Obj. & Mid & Mid obj. & Full & Obj. & Mid & Mid obj. \\
\midrule
Bird, 2.5\,fps & \mo{32.36} & \mo{25.99} & \mo{31.29} & \mo{24.58} & \mo{\ensuremath{-}0.74} & \mo{\ensuremath{-}1.50} & \mo{\ensuremath{-}0.66} & \mo{\ensuremath{-}1.38} & \mo{\ensuremath{-}0.57} & \mo{\ensuremath{-}0.47} & \mo{\ensuremath{-}0.51} & \mo{\ensuremath{-}0.46} & \mo{\ensuremath{-}0.08} & \mo{\ensuremath{-}0.26} & \mo{\ensuremath{-}0.15} & \mo{\ensuremath{-}0.36} & \mo{\ensuremath{+}0.38} & \mo{\ensuremath{-}0.04} & \mo{\ensuremath{+}0.36} & \mo{\ensuremath{-}0.04} \\
Excavator, 2.5\,fps & \mo{31.38} & \mo{26.48} & \mo{30.38} & \mo{25.32} & \mo{\ensuremath{-}0.65} & \mo{\ensuremath{-}0.82} & \mo{\ensuremath{-}0.59} & \mo{\ensuremath{-}0.76} & \mo{\ensuremath{-}0.13} & \mo{0.00} & \mo{\ensuremath{-}0.09} & \mo{\ensuremath{+}0.01} & \mo{\ensuremath{-}0.11} & \mo{\ensuremath{-}0.13} & \mo{\ensuremath{-}0.19} & \mo{\ensuremath{-}0.20} & \mo{\ensuremath{+}0.47} & \mo{\ensuremath{+}0.36} & \mo{\ensuremath{+}0.38} & \mo{\ensuremath{+}0.31} \\
Sunflower, 2.5\,fps & \mo{30.38} & \mo{24.60} & \mo{29.53} & \mo{23.06} & \mo{\ensuremath{-}0.84} & \mo{\ensuremath{-}1.75} & \mo{\ensuremath{-}0.79} & \mo{\ensuremath{-}1.59} & \mo{\ensuremath{-}0.51} & \mo{\ensuremath{-}0.24} & \mo{\ensuremath{-}0.44} & \mo{\ensuremath{-}0.25} & \mo{\ensuremath{-}0.12} & \mo{\ensuremath{-}0.26} & \mo{\ensuremath{-}0.14} & \mo{\ensuremath{-}0.29} & \mo{\ensuremath{+}0.35} & \mo{\ensuremath{+}0.26} & \mo{\ensuremath{+}0.40} & \mo{\ensuremath{+}0.26} \\
Jeep, 2.5\,fps & \mo{30.42} & \mo{25.39} & \mo{29.71} & \mo{24.75} & \mo{\ensuremath{-}0.01} & \mo{\ensuremath{-}0.82} & \mo{\ensuremath{+}0.04} & \mo{\ensuremath{-}1.00} & \mo{\ensuremath{-}0.32} & \mo{\ensuremath{-}0.26} & \mo{\ensuremath{-}0.22} & \mo{\ensuremath{-}0.24} & \mo{\ensuremath{+}0.10} & \mo{\ensuremath{-}0.12} & \mo{\ensuremath{+}0.09} & \mo{\ensuremath{-}0.22} & \mo{\ensuremath{+}0.38} & \mo{\ensuremath{+}0.44} & \mo{\ensuremath{+}0.41} & \mo{\ensuremath{+}0.53} \\
Bird, 1.25\,fps & \mo{29.00} & \mo{23.13} & \mo{28.07} & \mo{22.70} & \mo{0.00} & \mo{\ensuremath{-}1.06} & \mo{\ensuremath{-}0.01} & \mo{\ensuremath{-}1.30} & \mo{\ensuremath{-}0.04} & \mo{\ensuremath{-}0.23} & \mo{\ensuremath{-}0.11} & \mo{\ensuremath{-}0.57} & \mo{\ensuremath{+}0.14} & \mo{\ensuremath{-}0.20} & \mo{\ensuremath{+}0.07} & \mo{\ensuremath{-}0.35} & \mo{\ensuremath{+}0.85} & \mo{\ensuremath{+}0.16} & \mo{\ensuremath{+}1.15} & \mo{\ensuremath{+}0.54} \\
Excavator, 1.25\,fps & \mo{28.62} & \mo{23.83} & \mo{27.52} & \mo{22.72} & \mo{\ensuremath{-}0.46} & \mo{\ensuremath{-}0.75} & \mo{\ensuremath{-}0.46} & \mo{\ensuremath{-}0.79} & \mo{\ensuremath{-}0.14} & \mo{\ensuremath{-}0.16} & \mo{\ensuremath{-}0.18} & \mo{\ensuremath{-}0.22} & \mo{\ensuremath{-}0.08} & \mo{\ensuremath{+}0.02} & \mo{\ensuremath{-}0.59} & \mo{\ensuremath{-}0.32} & \mo{\ensuremath{+}0.88} & \mo{\ensuremath{+}0.57} & \mo{\ensuremath{+}0.65} & \mo{\ensuremath{+}0.38} \\
\bottomrule
\end{tabular}%
}

\end{table*}

\subsection{Computational cost}

\paragraph{Measurement protocol.}
Training and rendering costs are compared only between runs on the same GPU type (\cref{tab:cost_matched,tab:cost_fps});
timings are never pooled across GPU types.

\IfFileExists{sections/review/proof_fourd.tex}{
\paragraph{Model size and rendering speed.}
\method fits one 4D scene that is rendered at any time and viewpoint; on the rig, one model renders all four cameras
at every test timestamp. Of the event methods timed on the same GPU (\cref{tab:cost_fps}),
it renders fastest and with the fewest Gaussians on every scene: 4.5--4.6\,ms per frame (218--224\,FPS) against
5.2--5.9\,ms for E-D3DGS and 17.3--24.5\,ms for Event-4DGS, with 34--49\,\% fewer Gaussians than E-D3DGS.
}{}

\begin{table}[tbp]
  \centering
  \caption{\textbf{Training cost on matched hardware} (2.5\,fps, strict protocol): each block holds the runs of one scene
  on one GPU type. Seeds in brackets; median over runs, with the range in small type. Training wall-clock, iteration
  time p50\,/\,p95 and the final number of Gaussians. ``--'': not logged. $^{w}$Shared workstation GPU, timings
  uncontrolled.}
  \label{tab:cost_matched}
  \footnotesize
  \resizebox{\linewidth}{!}{
\begin{tabular}{lllccc}
\toprule
GPU & Scene & Method (seeds) & Train wall (min) & ms/it p50 / p95 & Gaussians ($10^3$) \\
\midrule
Quadro RTX 5000 & Bird & Event-4DGS~\cite{xu2025eventboosted} (0) & 121 & 277 / 315 & 154 \\
 &  & EdMCGS~\cite{wang2026edmcgs} (0,1) & 27\,{\scriptsize[26--27]} & 31 / 71 & 8 \\
 &  & \textbf{Ours} (0,1) & 100\,{\scriptsize[98--101]} & 224 / 271 & 114\,{\scriptsize[105--124]} \\
\midrule
Quadro RTX 5000 & Jeep & Event-4DGS~\cite{xu2025eventboosted} (1) & 101 & 237 / 276 & 124 \\
 &  & EdMCGS~\cite{wang2026edmcgs} (0,1) & 29\,{\scriptsize[28--30]} & 33 / 79 & 6\,{\scriptsize[6--7]} \\
 &  & \textbf{Ours} (0,1) & 101\,{\scriptsize[101--102]} & 228 / 272 & 98\,{\scriptsize[93--104]} \\
\midrule
RTX 3090 & Excavator & Event-4DGS~\cite{xu2025eventboosted} (1) & 67 & 154 / 188 & 122 \\
 &  & E-D3DGS~\cite{xu2025eventboosted} (0,1) & 29\,{\scriptsize[25--33]} & 60 / 82 & 146\,{\scriptsize[140--152]} \\
 &  & \textbf{Ours} (0,1) & 111\,{\scriptsize[110--112]} & 257 / 297 & 91\,{\scriptsize[84--97]} \\
\midrule
RTX 5090$^{w}$ & Sunflower & Def3DGS~\cite{yang2024deformable} (0) & 19 & -- & 110 \\
 &  & 4D-GS~\cite{wu2024gaussians4d} (0) & 58 & -- & 89 \\
 &  & \textbf{Ours} (0,1) & 117\,{\scriptsize[75--159]} & 246 / 377 & 130\,{\scriptsize[130--131]} \\
\bottomrule
\end{tabular}
}
\end{table}

\begin{table}[h]
  \centering
  \caption{\textbf{Rendering speed} of the trained models (2.5\,fps): time per rendered test frame over all
  test frames, two timed passes, one GPU type; each model's PSNR was recomputed during timing and matches its
  evaluation.}
  \label{tab:cost_fps}
  \footnotesize
  \resizebox{\linewidth}{!}{
\begin{tabular}{llcccc}
\toprule
Scene & Method & GPU & ms/frame p50 / p95 & FPS (p50) & Gaussians ($10^3$) \\
\midrule
Bird & Event-4DGS~\cite{xu2025eventboosted} & RTX 3090 & 18.2 / 18.5 & 55 & 154 \\
Bird & E-D3DGS~\cite{xu2025eventboosted} & RTX 3090 & 5.2 / 6.4 & 191 & 227 \\
Bird & \textbf{Ours} & RTX 3090 & 4.6 / 5.1 & 218 & 124 \\
Excavator & Event-4DGS~\cite{xu2025eventboosted} & RTX 3090 & 17.3 / 17.7 & 58 & 114 \\
Excavator & E-D3DGS~\cite{xu2025eventboosted} & RTX 3090 & 5.5 / 6.0 & 181 & 152 \\
Excavator & \textbf{Ours} & RTX 3090 & 4.5 / 4.8 & 224 & 84 \\
Jeep & Event-4DGS~\cite{xu2025eventboosted} & RTX 3090 & 17.8 / 18.2 & 56 & 128 \\
Jeep & E-D3DGS~\cite{xu2025eventboosted} & RTX 3090 & 5.9 / 6.4 & 170 & 141 \\
Jeep & \textbf{Ours} & RTX 3090 & 4.6 / 4.9 & 219 & 93 \\
Sunflower & Event-4DGS~\cite{xu2025eventboosted} & RTX 3090 & 24.5 / 25.1 & 41 & 183 \\
Sunflower & E-D3DGS~\cite{xu2025eventboosted} & RTX 3090 & 5.4 / 6.1 & 186 & 255 \\
Sunflower & \textbf{Ours} & RTX 3090 & 4.5 / 4.8 & 222 & 130 \\
\bottomrule
\end{tabular}
}
\end{table}

\section{Reproducibility}
\label{sec:supp_reproducibility}

The reported tables are generated by \texttt{paper/tools/make\_tables.py} from the per-run
\texttt{summary.json}, \texttt{event\_fidelity.json}, \texttt{flow\_eval\_dominant.json}, \texttt{tides\_eval.json}
and horizon files, and the figures are generated from the corresponding run outputs. Each run records its full configuration, a hash of
the trainer source and the GPU. The table generator checks that every row's configuration matches its label, that
all runs of an arm share one configuration, and that event runs use the scene's calibrated sensor. The source also contains automated checks for configuration consistency and selected numerical claims. The $2\sigma$ screening rule, where used, is a run-variation heuristic rather than a substitute for uncertainty estimates or statistical significance testing.
We plan to release the code, dataset splits, evaluation masks (including SAM\,2 prompts, mask rules and hashes), and sensor calibrations.

\IfFileExists{sections/review/proof_baselines.tex}{
\paragraph{Baseline training settings.}
\Cref{tab:baseline_settings} lists the training recipe and length of every baseline as run for the paper tables,
single-pair scenes and rig alike. Each baseline uses its authors' released recipe: the released real-scene command
where the authors provide one, and otherwise the released configuration with its real-scene switches.
}{}

\IfFileExists{sections/supp_review.tex}{
\section{Ablation, sensitivity and reliability of the final configuration}
\label{sec:supp_review}
This section evaluates individual components, parameter sensitivity, sensor noise and memory use. It also compares the
event-supervised system against matched RGB-only controls and tests event-time Gaussians on the rig. Each comparison
uses the control specified in its caption.
\IfFileExists{sections/review/ab_matched.tex}{
\paragraph{One switch at a time.}
\Cref{tab:ab_matched} turns off one part of the final configuration at a time on Bird and Excavator at 2.5\,fps
(strict protocol). The control and every arm were trained twice with the same initialisation, code and GPU type; each value is
the arm mean minus the control mean over all test frames. Per scene and metric, the band $u$ is the largest
difference between the two runs of any one row. Removing the event-time Gaussians is worse on every metric on both
scenes. Removing $\Lfirst$ lowers object SSIM on Bird by \val{rv@ab@bird_C@NOFIRST@mask_ssim}.
For the comparison with count-integral supervision, see \cref{tab:binned}. \Cref{tab:pe_where} additionally
compares the per-event supervision package with count integrals and CMax on the four single-pair scenes.
Without the survival term or the missed-crossing hypotheses,
every image metric stays within run-to-run variation ($|\text{effect}|<u$) on both scenes, as it does without $\Lquiet$
on Bird. These terms are part of the likelihood: the hypotheses let a pair of events explain a brightness change larger
than one threshold when crossings are missed, and the survival and quiet terms constrain the signal between events and
at pixels without events (\cref{sec:likelihood}).

\begin{table*}[t]
  \centering
  \caption{\textbf{One switch at a time on the final configuration} (2.5\,fps, strict protocol, all test frames).
  Two training runs per row (same initialisation, code and GPU type, RTX 2080 Ti). First row: control, absolute values.
  Other rows: arm $-$ control. Coloured: $|\text{effect}|\ge u$ (\abw{red}: worse, \abb{blue}: better);
  $^{\ast}$: $|\text{effect}|\ge 2u$ and neither arm run lies between the two control runs. $u$: largest
  difference between the two runs of any row, per scene and metric.}
  \label{tab:ab_matched}
  \resizebox{\linewidth}{!}{%
\begin{tabular}{l|cccccc|cccccc}
\toprule
 & \multicolumn{6}{c|}{Bird} & \multicolumn{6}{c}{Excavator} \\
Arm & SSIM$\uparrow$ & LPIPS$\downarrow$ & Obj.\,SSIM$\uparrow$ & Obj.\,LPIPS$\downarrow$ & PSNR$\uparrow$ & Obj.\,PSNR$\uparrow$ & SSIM$\uparrow$ & LPIPS$\downarrow$ & Obj.\,SSIM$\uparrow$ & Obj.\,LPIPS$\downarrow$ & PSNR$\uparrow$ & Obj.\,PSNR$\uparrow$ \\
\midrule
Control (absolute, mean of 2 draws) & 0.900 & 0.057 & 0.748 & 0.122 & 33.09 & 26.23 & 0.923 & 0.071 & 0.814 & 0.100 & 32.00 & 26.82 \\
\midrule
$-$event-time Gaussians ($m{=}0$) & \abw{$-$0.0041}$^{\ast}$ & \abw{+0.0050} & \abw{$-$0.0160}$^{\ast}$ & \abw{+0.0131}$^{\ast}$ & \abw{$-$0.63}$^{\ast}$ & \abw{$-$0.72}$^{\ast}$ & \abw{$-$0.0041}$^{\ast}$ & \abw{+0.0062} & \abw{$-$0.0129}$^{\ast}$ & \abw{+0.0095} & \abw{$-$1.12}$^{\ast}$ & \abw{$-$1.21}$^{\ast}$ \\
$-\Lfirst$ & \abw{$-$0.0024} & +0.0002 & \abw{$-$0.0170}$^{\ast}$ & +0.0026 & \abw{$-$0.30} & \abw{$-$0.49} & +0.0001 & \abb{$-$0.0054} & $-$0.0028 & $-$0.0062 & +0.02 & $-$0.17 \\
$-$survival term & $-$0.0005 & +0.0000 & $-$0.0003 & $-$0.0020 & $-$0.02 & +0.01 & +0.0006 & $-$0.0030 & +0.0014 & $-$0.0047 & +0.13 & +0.03 \\
$-$missed crossings ($n_{\max}{=}1$, no hidden crossing) & $-$0.0002 & +0.0007 & $-$0.0007 & +0.0004 & $-$0.03 & $-$0.01 & +0.0010 & $-$0.0039 & +0.0012 & $-$0.0048 & +0.11 & $-$0.02 \\
$-\Lquiet$ & $-$0.0001 & $-$0.0011 & $-$0.0003 & $-$0.0017 & +0.04 & +0.02 & \abb{+0.0020} & \abb{$-$0.0057} & \abb{+0.0046} & \abb{$-$0.0074} & +0.34 & +0.21 \\
\bottomrule
\end{tabular}%
}
\end{table*}

\IfFileExists{sections/review/anchorcmax.tex}{
\IfFileExists{tables/new_macros.tex}{}{}
\paragraph{Anchor of the event objective and CMax.}
\Cref{tab:anchorcmax} removes the anchored count term $\Lint$ or contrast maximisation from the final configuration on
Bird and Excavator at 2.5\,fps. The setup is that of \cref{tab:ab_matched} (two training runs per row, same initialisation, code and
GPU type), on RTX 3090 with a new control pair. $\Lint$ is the anchor of the per-event objective
(\cref{eq:event_objective}): on these scenes it ties every knot render to a training frame through the signed event count and so gives
the per-event terms, which constrain only changes inside a window, their reference level (\cref{sec:likelihood}).
Removing this anchor is worse on every image metric on both scenes, by at
least $2u$ and with separated runs: PSNR changes by \val{nw@ab@bird_C@NOANCHOR@psnr@e}\,dB on Bird and
\val{nw@ab@excavator_C@NOANCHOR@psnr@e}\,dB on Excavator, LPIPS by \val{nw@ab@bird_C@NOANCHOR@lpips@e} and
\val{nw@ab@excavator_C@NOANCHOR@lpips@e}. It also raises the withheld-event Chamfer distance of \cref{tab:horizon}, by
\val{nw@ab@bird_C@NOANCHOR@cham@e} on Bird and \val{nw@ab@excavator_C@NOANCHOR@cham@e} on Excavator. Removing CMax leaves every image metric and the Chamfer
distance within run-to-run variation on both scenes.

\begin{table*}[t]
  \centering
  \caption{\textbf{Anchor of the per-event objective ($\Lint$, \cref{eq:count_residual}) and CMax} (2.5\,fps, strict
  protocol, all test frames). Mean of two training runs
  per row (same initialisation, code and GPU type, RTX 3090). Control: the configuration of the control of \cref{tab:ab_matched}.
  Mid obj.\,PSNR: object PSNR on the mid-gap frames (\cref{tab:main_midgap}). Chamfer: withheld-event prediction with the
  protocol and evaluator of \cref{tab:horizon}, lower is better. $^{\ast}$: $|\text{arm}-\text{control}|\ge 2u$ and neither
  arm run lies between the two control runs; $u$: largest difference between the two runs of any row, per scene and
  metric.}
  \label{tab:anchorcmax}
\resizebox{\linewidth}{!}{%
\begin{tabular}{llcccccccc}
\toprule
Scene & Arm & SSIM$\uparrow$ & LPIPS$\downarrow$ & Obj.\,SSIM$\uparrow$ & Obj.\,LPIPS$\downarrow$ & PSNR$\uparrow$ & Obj.\,PSNR$\uparrow$ & Mid obj.\,PSNR$\uparrow$ & Chamfer$\downarrow$ \\
\midrule
Bird, 2.5\,fps & control (final configuration) & 0.900 & 0.056 & 0.747 & 0.121 & 33.09 & 26.26 & 25.02 & 0.250 \\
Bird, 2.5\,fps & no CMax & 0.900 & 0.057 & 0.748 & 0.120 & 33.17 & 26.36 & 25.05 & 0.257 \\
Bird, 2.5\,fps & no anchored count $\Lint$ & 0.897$^{\ast}$ & 0.069$^{\ast}$ & 0.738$^{\ast}$ & 0.146$^{\ast}$ & 31.67$^{\ast}$ & 24.93$^{\ast}$ & 23.50$^{\ast}$ & 0.288$^{\ast}$ \\
\midrule
Excavator, 2.5\,fps & control (final configuration) & 0.924 & 0.068 & 0.815 & 0.097 & 32.08 & 26.82 & 25.78 & 0.331 \\
Excavator, 2.5\,fps & no CMax & 0.925 & 0.066 & 0.818 & 0.095 & 32.24 & 26.96 & 25.97 & 0.332 \\
Excavator, 2.5\,fps & no anchored count $\Lint$ & 0.918$^{\ast}$ & 0.084$^{\ast}$ & 0.803$^{\ast}$ & 0.117$^{\ast}$ & 30.30$^{\ast}$ & 25.39$^{\ast}$ & 24.23$^{\ast}$ & 0.392$^{\ast}$ \\
\bottomrule
\end{tabular}%
}

\end{table*}
}{}
}{}
\IfFileExists{sections/review/sens.tex}{
\paragraph{Sensitivity.}
\Cref{tab:sens} collects every existing run that changes one parameter and nothing else; the generator checks each
run's configuration against its control. Block (a) uses two runs per row on one GPU type and the band rule of
\cref{tab:ab_matched}, with $u$ taken over the runs of that scene in the block. Block (b) is a screen of the base
configuration (RTX 3090) against the mean of the control runs (count in the Draws column) on mixed GPU types, on R
frames (the three quarters of the test frames that are not validation frames), marked against each scene's PSNR noise
band only; it has no SSIM or LPIPS band. Block (c) compares single runs on Jeep at 5\,fps (RTX 3090) and is shown
unmarked. Parameters not in the table were not varied.

\begin{table*}[t]
  \centering
  \caption{\textbf{Sensitivity} (strict protocol). Each row: one parameter changed (value, with the default in
  brackets), arm $-$ control. Colours and $^{\ast}$ as in \cref{tab:ab_matched}; in (b) only the PSNR columns can be
  marked. Draws: runs of the arm and of the control.}
  \label{tab:sens}
  \resizebox{\linewidth}{!}{%
\begin{tabular}{llclcccccc}
\toprule
Parameter & Value (default) & Cell & Draws & SSIM$\uparrow$ & LPIPS$\downarrow$ & Obj.\,SSIM$\uparrow$ & Obj.\,LPIPS$\downarrow$ & PSNR$\uparrow$ & Obj.\,PSNR$\uparrow$ \\
\midrule
\multicolumn{10}{l}{\textit{(a) Final configuration, 2.5\,fps, RTX 2080 Ti; arm $-$ control, 2+2 draws}} \\
ETG copies $m$ & 0 (8) & Bird & 2+2 & \abw{$-$0.0041}$^{\ast}$ & \abw{+0.0050} & \abw{$-$0.0160}$^{\ast}$ & \abw{+0.0131}$^{\ast}$ & \abw{$-$0.63}$^{\ast}$ & \abw{$-$0.72}$^{\ast}$ \\
ETG copies $m$ & 16 (8) & Bird & 2+2 & +0.0002 & $-$0.0018 & \abb{+0.0016} & $-$0.0025 & +0.09 & +0.12 \\
ETG copies $m$ & 32 (8) & Bird & 2+2 & +0.0008 & \abb{$-$0.0035} & \abb{+0.0038}$^{\ast}$ & \abb{$-$0.0065} & +0.18 & \abb{+0.22} \\
ETG copies $m$ & 40 (8) & Bird & 2+2 & +0.0002 & $-$0.0023 & \abb{+0.0032}$^{\ast}$ & \abb{$-$0.0050} & +0.15 & \abb{+0.22} \\
ETG copies $m$ & 0 (8) & Excavator & 2+2 & \abw{$-$0.0041}$^{\ast}$ & \abw{+0.0062} & \abw{$-$0.0129}$^{\ast}$ & \abw{+0.0095}$^{\ast}$ & \abw{$-$1.12}$^{\ast}$ & \abw{$-$1.21}$^{\ast}$ \\
ETG copies $m$ & 16 (8) & Excavator & 2+2 & +0.0008 & $-$0.0031 & +0.0019 & \abb{$-$0.0047} & +0.22 & +0.14 \\
ETG copies $m$ & 32 (8) & Excavator & 2+2 & +0.0003 & $-$0.0028 & +0.0001 & \abb{$-$0.0041} & +0.13 & +0.05 \\
ETG copies $m$ & 16 (8) & Jeep & 2+2 & +0.0002 & $-$0.0007 & \abb{+0.0009} & $-$0.0010 & +0.02 & +0.03 \\
ETG copies $m$ & 32 (8) & Jeep & 2+2 & $-$0.0003 & $-$0.0002 & +0.0002 & +0.0012 & $-$0.01 & $-$0.02 \\
ETG copies $m$ & 16 (8) & Sunflower & 2+2 & +0.0002 & $-$0.0028 & +0.0007 & $-$0.0053 & +0.14 & +0.27 \\
ETG copies $m$ & 32 (8) & Sunflower & 2+2 & +0.0003 & $-$0.0041 & +0.0042 & $-$0.0085 & +0.25 & +0.48 \\
missed crossings $n_{\max}$ & 1 (4) & Bird & 2+2 & $-$0.0002 & +0.0007 & $-$0.0007 & +0.0004 & $-$0.03 & $-$0.01 \\
missed crossings $n_{\max}$ & 1 (4) & Excavator & 2+2 & +0.0010 & $-$0.0039 & +0.0012 & $-$0.0048 & +0.11 & $-$0.02 \\
\midrule
\multicolumn{10}{l}{\textit{(b) Base configuration, 2.5\,fps; arm $-$ mean of the control draws, R frames}} \\
motion knot spacing & 0.033\,s (0.05) & Bird & 1 vs 6 & $-$0.0010 & +0.0003 & $-$0.0043 & +0.0023 & $-$0.12 & $-$0.08 \\
motion knot spacing & 0.033\,s (0.05) & Excavator & 1 vs 5 & $-$0.0014 & +0.0032 & $-$0.0028 & +0.0040 & $-$0.23 & $-$0.21 \\
motion knot spacing & 0.033\,s (0.05) & Jeep & 1 vs 5 & $-$0.0014 & +0.0014 & $-$0.0048 & +0.0034 & $-$0.13 & \abw{$-$0.17} \\
motion knot spacing & 0.033\,s (0.05) & Sunflower & 1 vs 9 & +0.0001 & $-$0.0009 & +0.0003 & $-$0.0011 & +0.08 & +0.18 \\
motion knot spacing & 0.1\,s (0.05) & Bird & 1 vs 6 & +0.0001 & +0.0007 & +0.0015 & +0.0000 & +0.03 & +0.03 \\
motion knot spacing & 0.1\,s (0.05) & Excavator & 1 vs 5 & +0.0026 & $-$0.0083 & +0.0022 & $-$0.0084 & +0.26 & +0.05 \\
motion knot spacing & 0.1\,s (0.05) & Jeep & 1 vs 5 & +0.0013 & $-$0.0011 & +0.0097 & $-$0.0046 & +0.07 & \abb{+0.24} \\
motion knot spacing & 0.1\,s (0.05) & Sunflower & 1 vs 9 & $-$0.0003 & $-$0.0025 & $-$0.0043 & $-$0.0062 & +0.02 & $-$0.05 \\
motion bases $B$ & 128 (64) & Bird & 1 vs 6 & +0.0003 & $-$0.0019 & +0.0038 & $-$0.0052 & +0.13 & \abb{+0.30} \\
motion bases $B$ & 128 (64) & Excavator & 1 vs 5 & $-$0.0010 & +0.0011 & $-$0.0032 & +0.0021 & $-$0.21 & $-$0.24 \\
motion bases $B$ & 128 (64) & Jeep & 1 vs 5 & +0.0001 & $-$0.0004 & $-$0.0022 & $-$0.0030 & $-$0.01 & +0.01 \\
motion bases $B$ & 128 (64) & Sunflower & 1 vs 9 & $-$0.0025 & +0.0077 & $-$0.0182 & +0.0190 & $-$0.61 & \abw{$-$1.10} \\
event start & 3k (5k) & Bird & 1 vs 6 & +0.0004 & $-$0.0012 & +0.0008 & $-$0.0043 & +0.11 & +0.18 \\
event start & 3k (5k) & Excavator & 1 vs 5 & $-$0.0021 & +0.0009 & $-$0.0076 & +0.0041 & $-$0.08 & $-$0.17 \\
event start & 3k (5k) & Jeep & 1 vs 5 & +0.0007 & $-$0.0013 & +0.0014 & $-$0.0045 & +0.05 & +0.08 \\
event start & 3k (5k) & Sunflower & 1 vs 9 & +0.0026 & $-$0.0066 & +0.0183 & $-$0.0172 & \abb{+0.74} & \abb{+1.42} \\
event start & 8k (5k) & Bird & 1 vs 6 & $-$0.0009 & +0.0008 & $-$0.0064 & +0.0051 & \abw{$-$0.23} & \abw{$-$0.45} \\
event start & 8k (5k) & Excavator & 1 vs 5 & +0.0015 & $-$0.0048 & +0.0002 & $-$0.0048 & +0.11 & $-$0.08 \\
event start & 8k (5k) & Jeep & 1 vs 5 & $-$0.0006 & +0.0009 & $-$0.0027 & +0.0000 & $-$0.06 & $-$0.11 \\
event start & 8k (5k) & Sunflower & 1 vs 9 & $-$0.0008 & $-$0.0008 & $-$0.0090 & $-$0.0001 & $-$0.13 & $-$0.32 \\
\midrule
\multicolumn{10}{l}{\textit{(c) Final configuration, Jeep, 5\,fps, RTX 3090; arm $-$ control, no band}} \\
event weight $\lambda_{\mathrm{ev}}$ (\texttt{w\_event}) & 2.5 (5) & Jeep & 1 vs 1 & +0.0005 & $-$0.0009 & +0.0046 & $-$0.0051 & +0.10 & +0.17 \\
event weight $\lambda_{\mathrm{ev}}$ (\texttt{w\_event}) & 1 (5) & Jeep & 1 vs 1 & +0.0002 & $-$0.0006 & +0.0027 & $-$0.0036 & +0.03 & +0.12 \\
event start (\texttt{event\_start\_iter}) & 15000 (5000) & Jeep & 1 vs 1 & $-$0.0004 & +0.0006 & +0.0001 & +0.0024 & $-$0.08 & $-$0.07 \\
CMax weight (\texttt{w\_cmax}) & 0 (0.05) & Jeep & 1 vs 1 & $-$0.0002 & +0.0004 & $-$0.0013 & $-$0.0012 & $-$0.01 & $-$0.09 \\
\bottomrule
\end{tabular}%
}

\end{table*}
}{}
\IfFileExists{sections/review/noise.tex}{
\paragraph{Event noise.}
We measured noise on the training-visible events only. On the single-pair scenes no pixel is hot, and isolated
events in static regions, an upper bound on stationary background activity, are at most
\val{rv@noise@mono@ba_max}\,\% of all events (measured at 1.25\,fps). Most static-region events are clustered in
space and time and come in bursts between frames, so they record real changes. The rig streams are much noisier.
Over the \val{rv@noise@rig@n_cams} event cameras of the six clips, isolated background-activity events are
\val{rv@noise@rig@ba_min}--\val{rv@noise@rig@ba_max}\,\% of the events (median \val{rv@noise@rig@ba_median}\,\%),
and hot pixels carry at most \val{rv@noise@rig@hot_max}\,\%. Every rig result in this paper is therefore obtained on streams
with substantial background activity, without an explicit noise model. We did not
inject synthetic noise.
}{}
\IfFileExists{sections/review/mem.tex}{
\paragraph{Memory.}
Peak GPU memory of Ours during training is \val{rv@mem@min}--\val{rv@mem@max}\,GB on every run that logged it
(\cref{tab:cost_mem}). Test-time rendering reads no events. The single-pair runs of \val{rv@mem@nolog_names} in
\cref{tab:main_scenes} did not log peak memory, and neither did the official E-D3DGS.

\begin{table}[h]
  \centering
  \caption{\textbf{Peak GPU memory of Ours during training.} PyTorch peak reserved memory; $^{s}$: peak process
  memory from \texttt{nvidia-smi}. A range spans runs.}
  \label{tab:cost_mem}
  \footnotesize
  \resizebox{\linewidth}{!}{
\begin{tabular}{lllc}
\toprule
Setting & Scene / clip & GPU & Peak memory (GB) \\
\midrule
2.5\,fps (\cref{tab:main_scenes}) & Excavator & RTX 3090 & 5.4--5.7 \\
rig 2.5\,Hz (\cref{tab:rig}) & Tube roll & RTX 5000$^{s}$ & 6.5 \\
rig 2.5\,Hz (\cref{tab:rig}) & Kick-ups & RTX 5000$^{s}$ & 5.6 \\
rig 2.5\,Hz (\cref{tab:rig}) & Drop toys & RTX 5000$^{s}$ & 7.9 \\
rig 2.5\,Hz (\cref{tab:rig}) & Plant, coloured light & RTX 5000$^{s}$ & 4.5 \\
rig 2.5\,Hz (\cref{tab:rig}) & Plant, white light & RTX 5000$^{s}$ & 6.8 \\
rig 2.5\,Hz (\cref{tab:rig}) & Fan blades & RTX 5000$^{s}$ & 7.8 \\
5\,fps (\cref{tab:fps}) & Bird & RTX 3090 & 5.3 \\
5\,fps (\cref{tab:fps}) & Excavator & RTX 3090 & 5.6 \\
5\,fps (\cref{tab:fps}) & Jeep & RTX 3090 & 5.3 \\
5\,fps (\cref{tab:fps}) & Sunflower & RTX 3090 & 7.9 \\
\bottomrule
\end{tabular}
}
\end{table}
}{}
\IfFileExists{sections/review/rgbmatched.tex}{
\IfFileExists{tables/new_macros.tex}{}{}
\paragraph{Matched RGB-only control.}
The RGB-only rows of \cref{tab:main,tab:fps} come from a separately configured model. \Cref{tab:rgbmatched} instead removes the events from
each reported \method run: the control reruns that run with the same configuration, code and GPU type, with the event
terms, contrast maximisation and the learned sensor switched off, together with every component that needs the event
stream. At 2.5 and 1.25\,fps, \method is better than its matched control on all six metrics in all
\val{nw@rgb@cd@cells} cells. 
At 5\,fps, with the \method run of \cref{tab:fps}, it is better on SSIM, object SSIM, PSNR and object PSNR on all
\val{nw@rgb@b@cells} scenes; the control has the lower LPIPS and object LPIPS on \val{nw@rgb@rgbbetter@lpips@where}.

\begin{table*}[t]
  \centering
  \caption{\textbf{Matched RGB-only control} (all test frames). Each control reruns the \method run above it with the
  same configuration, code and GPU type, with the event terms, contrast maximisation and the learned sensor removed,
  together with every component that needs the event stream. A \method run that keeps such a component is
  marked B for background support or P for event-integrated pseudo-frames. At
  1.25\,fps both rows are the mean of two runs. Components that act on RGB training (N, L, 100) stay in the control; O stays but moves only
  event-time cameras. \method row config: the configuration of the reported row, rerun on the GPU type of its control. $^{\ddagger}$The reported row ran on RTX 5090; this is its configuration rerun on RTX 3090.
  5\,fps: the \method run of \cref{tab:fps}; the RGB-only entry there is not this control.
  Bold: the better value of each pair.}
  \label{tab:rgbmatched}
\resizebox{\linewidth}{!}{%
\begin{tabular}{llllcccccc}
\toprule
Scene & Rate & Row & GPU & SSIM$\uparrow$ & LPIPS$\downarrow$ & Obj.\,SSIM$\uparrow$ & Obj.\,LPIPS$\downarrow$ & PSNR$\uparrow$ & Obj.\,PSNR$\uparrow$ \\
\midrule
\multicolumn{10}{l}{\textit{5\,fps: the \method run of the 5\,fps column of \cref{tab:fps}, and its matched control}} \\
Bird & 5\,fps & \method, final config & RTX 3090 & \textbf{0.911} & \textbf{0.048} & \textbf{0.803} & \textbf{0.100} & \textbf{34.97} & \textbf{28.64} \\
 & & matched RGB-only control & RTX 3090 & 0.906 & 0.055 & 0.755 & 0.125 & 32.65 & 25.32 \\
Excavator & 5\,fps & \method, final config, incl.\ B & RTX 3090 & \textbf{0.937} & 0.055 & \textbf{0.857} & 0.074 & \textbf{34.20} & \textbf{29.16} \\
 & & matched RGB-only control & RTX 3090 & 0.931 & \textbf{0.049} & 0.829 & \textbf{0.065} & 32.17 & 26.79 \\
Jeep & 5\,fps & \method, final config & RTX 3090 & \textbf{0.903} & 0.039 & \textbf{0.813} & 0.078 & \textbf{32.89} & \textbf{27.98} \\
 & & matched RGB-only control & RTX 3090 & 0.901 & \textbf{0.038} & 0.806 & \textbf{0.068} & 32.16 & 27.52 \\
Sunflower & 5\,fps & \method, final config & RTX 3090 & \textbf{0.906} & \textbf{0.032} & \textbf{0.832} & \textbf{0.036} & \textbf{32.23} & \textbf{27.85} \\
 & & matched RGB-only control & RTX 3090 & 0.898 & 0.035 & 0.765 & 0.048 & 30.67 & 24.18 \\
\midrule
\multicolumn{10}{l}{\textit{2.5 and 1.25\,fps: the reported \method rows, and their matched controls}} \\
Bird & 2.5\,fps & \method row as reported & RTX 5000 & \textbf{0.900} & \textbf{0.056} & \textbf{0.745} & \textbf{0.122} & \textbf{33.05} & \textbf{26.16} \\
 & & matched RGB-only control & RTX 5000 & 0.886 & 0.082 & 0.681 & 0.182 & 28.86 & 21.67 \\
Jeep & 2.5\,fps & \method row as reported & RTX 5000 & \textbf{0.892} & \textbf{0.044} & \textbf{0.772} & \textbf{0.090} & \textbf{31.79} & \textbf{26.57} \\
 & & matched RGB-only control & RTX 5000 & 0.876 & 0.060 & 0.707 & 0.120 & 28.83 & 23.35 \\
Excavator & 2.5\,fps & \method row as reported, incl.\ B & RTX 3090 & \textbf{0.925} & \textbf{0.064} & \textbf{0.819} & \textbf{0.093} & \textbf{32.39} & \textbf{27.08} \\
 & & matched RGB-only control & RTX 3090 & 0.912 & 0.072 & 0.764 & 0.107 & 28.25 & 22.62 \\
Sunflower & 2.5\,fps & \method row config, RTX 3090 rerun$^{\ddagger}$ & RTX 3090 & \textbf{0.896} & \textbf{0.044} & \textbf{0.784} & \textbf{0.069} & \textbf{30.59} & \textbf{24.70} \\
 & & matched RGB-only control & RTX 3090 & 0.881 & 0.062 & 0.663 & 0.123 & 27.38 & 19.54 \\
Bird & 1.25\,fps & \method row as reported, incl.\ P & RTX 2080 Ti & \textbf{0.887} & \textbf{0.065} & \textbf{0.715} & \textbf{0.158} & \textbf{31.29} & \textbf{24.44} \\
 & & matched RGB-only control & RTX 2080 Ti & 0.845 & 0.146 & 0.620 & 0.279 & 23.80 & 18.68 \\
Jeep & 1.25\,fps & \method row as reported, incl.\ P & RTX 2080 Ti & \textbf{0.865} & \textbf{0.057} & \textbf{0.676} & \textbf{0.135} & \textbf{29.43} & \textbf{23.99} \\
 & & matched RGB-only control & RTX 2080 Ti & 0.810 & 0.138 & 0.500 & 0.281 & 22.31 & 16.95 \\
Excavator & 1.25\,fps & \method row as reported, incl.\ P & RTX 2080 Ti & \textbf{0.904} & \textbf{0.088} & \textbf{0.771} & \textbf{0.130} & \textbf{30.17} & \textbf{25.02} \\
 & & matched RGB-only control & RTX 2080 Ti & 0.865 & 0.151 & 0.671 & 0.210 & 23.17 & 17.91 \\
Sunflower & 1.25\,fps & \method row as reported, incl.\ P & RTX 2080 Ti & \textbf{0.874} & \textbf{0.059} & \textbf{0.705} & \textbf{0.123} & \textbf{28.28} & \textbf{21.27} \\
 & & matched RGB-only control & RTX 2080 Ti & 0.847 & 0.104 & 0.630 & 0.200 & 24.38 & 17.98 \\
\bottomrule
\end{tabular}%
}

\end{table*}
}{}   
\IfFileExists{sections/review/stale_new.tex}{

\paragraph{Event-time Gaussians on the rig.}
\Cref{tab:rig_copies} removes the event-time Gaussians ($m{=}0$) from the \method rows of three rig clips. As on Bird and
Excavator (\cref{tab:ab_matched}), every metric is worse on every clip. Full-frame PSNR drops by 1.3--2.6\,dB, and object
SSIM by .017--.045.

\begin{table*}[t]
  \centering
  \caption{\textbf{Event-time Gaussians on the rig} (2.5\,Hz, strict protocol, four cameras). Control: the \method row of
  \cref{tab:rig} on the same GPU type (Quadro RTX 5000), rerun twice with newer code in which every added option is off.
  Other rows: arm $-$ control, two runs each. Coloured (\abw{red}: worse, \abb{blue}: better) when the change
  exceeds the larger of the spread of the two control runs and the floor (.001 for SSIM and LPIPS, .05\,dB for
  PSNR), and both arm runs move the same way.}
  \label{tab:rig_copies}
  \small
\resizebox{\linewidth}{!}{%
\begin{tabular}{llcccccc}
\toprule
Clip & Row & SSIM$\uparrow$ & LPIPS$\downarrow$ & Obj.\,SSIM$\uparrow$ & Obj.\,LPIPS$\downarrow$ & PSNR$\uparrow$ & Obj.\,PSNR$\uparrow$ \\
\midrule
\multirow{2}{*}{Tube roll} & Control (absolute) & 0.929 & 0.047 & 0.801 & 0.064 & 31.52 & 25.81 \\
 & $-$event-time Gaussians ($m{=}0$) & \abw{$-$0.0059} & \abw{+0.0050} & \abw{$-$0.0232} & \abw{+0.0097} & \abw{$-$1.29} & \abw{$-$1.39} \\
\midrule
\multirow{2}{*}{Kick-ups} & Control (absolute) & 0.944 & 0.053 & 0.792 & 0.118 & 31.66 & 24.19 \\
 & $-$event-time Gaussians ($m{=}0$) & \abw{$-$0.0071} & \abw{+0.0093} & \abw{$-$0.0451} & \abw{+0.0345} & \abw{$-$2.60} & \abw{$-$2.99} \\
\midrule
\multirow{2}{*}{Drop toys} & Control (absolute) & 0.961 & 0.046 & 0.843 & 0.072 & 33.58 & 23.10 \\
 & $-$event-time Gaussians ($m{=}0$) & \abw{$-$0.0016} & \abw{+0.0031} & \abw{$-$0.0168} & \abw{+0.0135} & \abw{$-$1.29} & \abw{$-$1.59} \\
\bottomrule
\end{tabular}%
}

\end{table*}
}{}
}{}
\subsection{Rig mask comparison}
\label{sec:rig_sam_check}

\begin{figure*}[t]
  \centering
  \setlength{\tabcolsep}{1pt}
  \renewcommand{\arraystretch}{0.6}
  \begin{tabular}{@{}rcccccc@{}}
   & \scriptsize Tube roll & \scriptsize Kick-ups & \scriptsize Drop toys & \scriptsize Plant, coloured light & \scriptsize Plant, white light & \scriptsize Fan blades \\
  \rotatebox{90}{\scriptsize\quad Rule} & \includegraphics[width=0.158\linewidth]{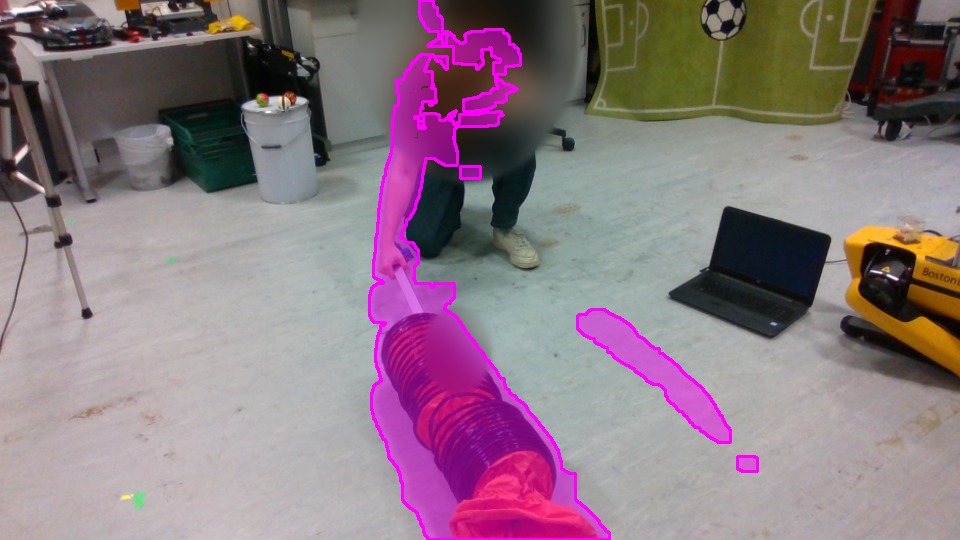} & \includegraphics[width=0.158\linewidth]{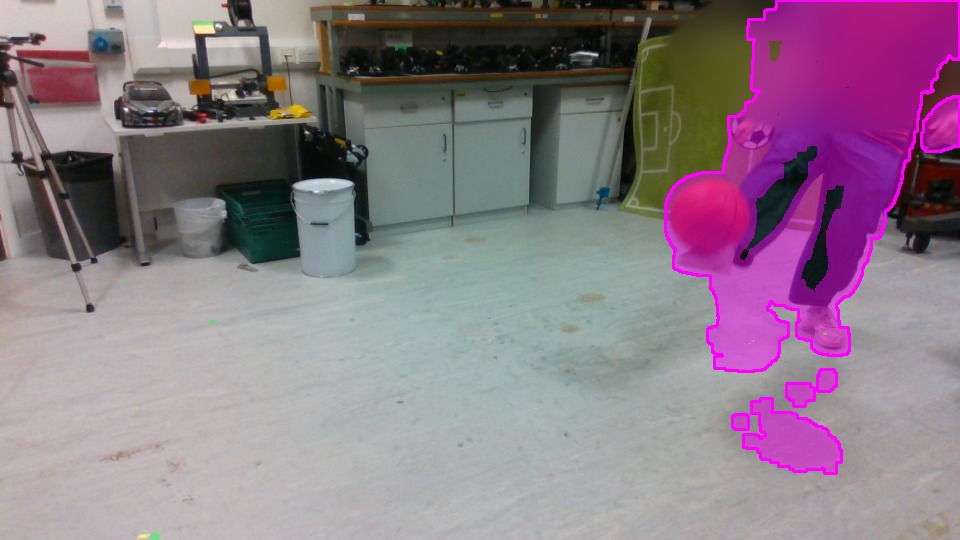} & \includegraphics[width=0.158\linewidth]{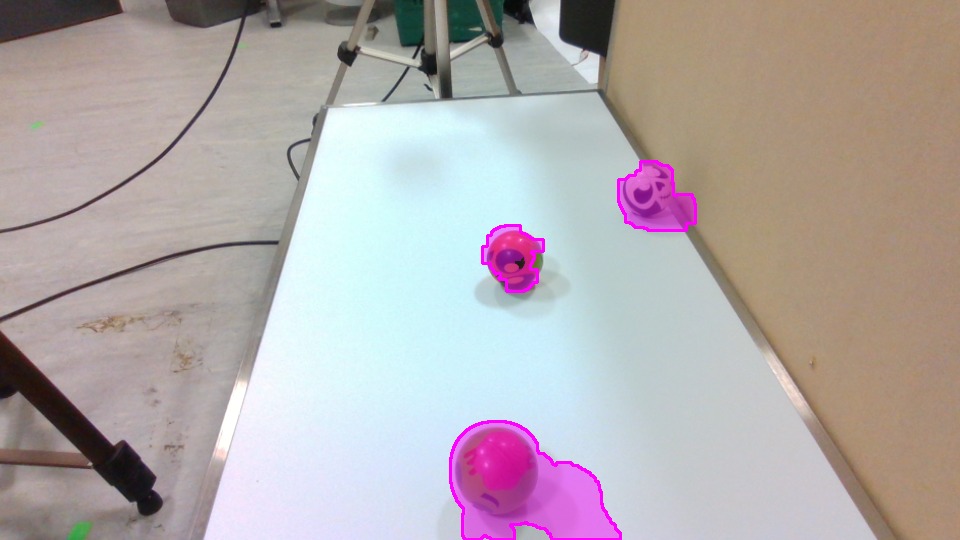} & \includegraphics[width=0.158\linewidth]{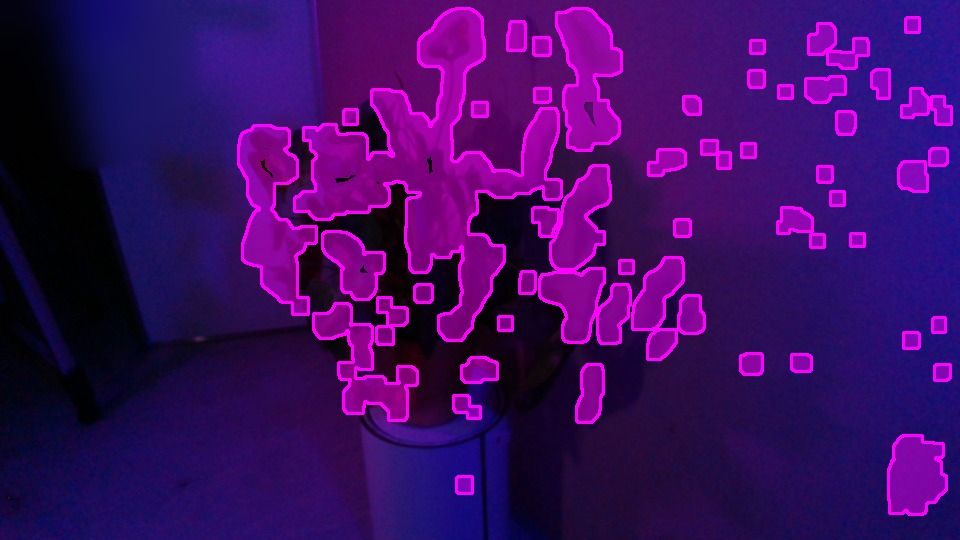} & \includegraphics[width=0.158\linewidth]{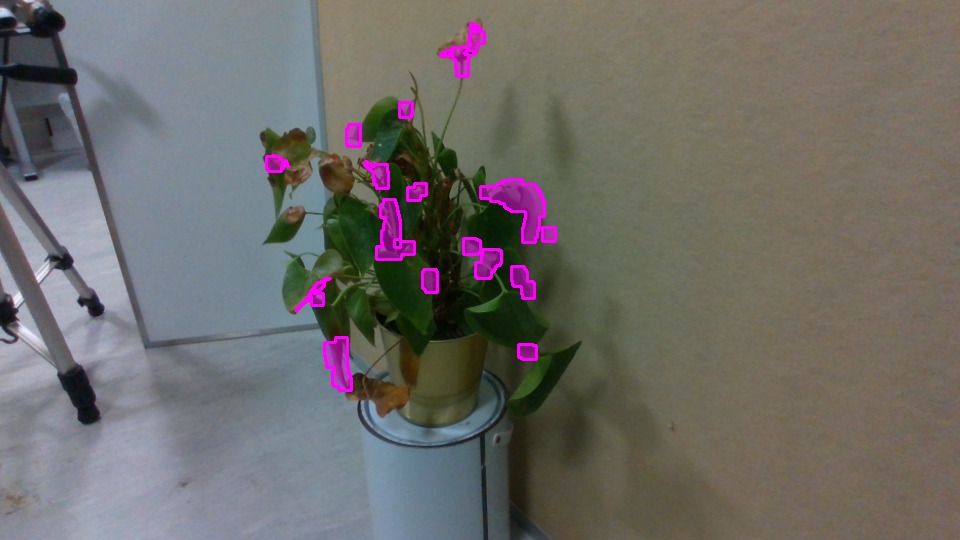} & \includegraphics[width=0.158\linewidth]{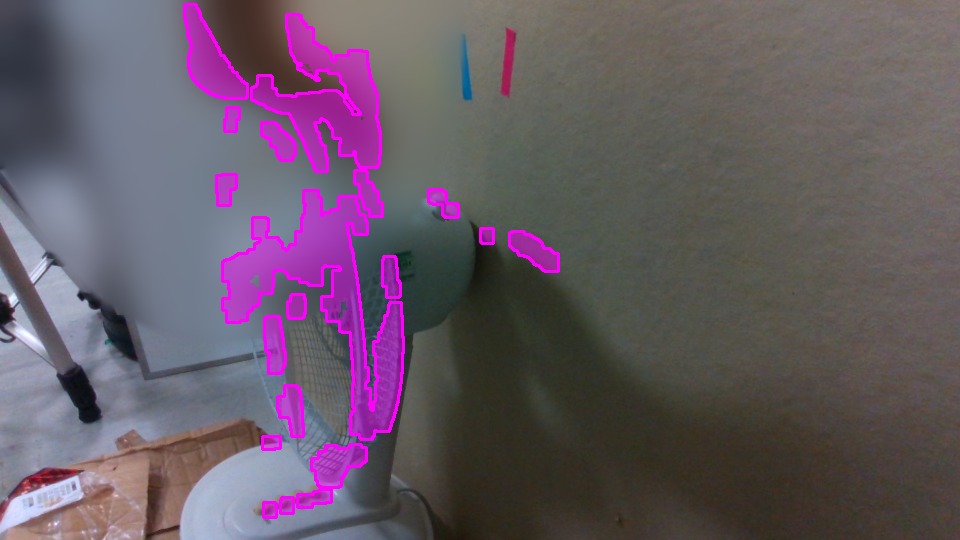} \\
  \rotatebox{90}{\scriptsize\ \ SAM\,2.1} & \includegraphics[width=0.158\linewidth]{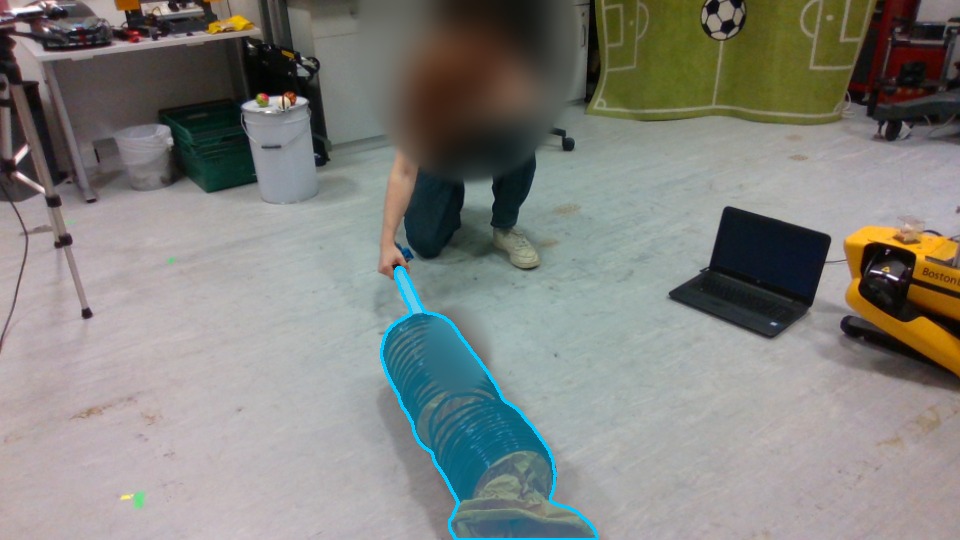} & \includegraphics[width=0.158\linewidth]{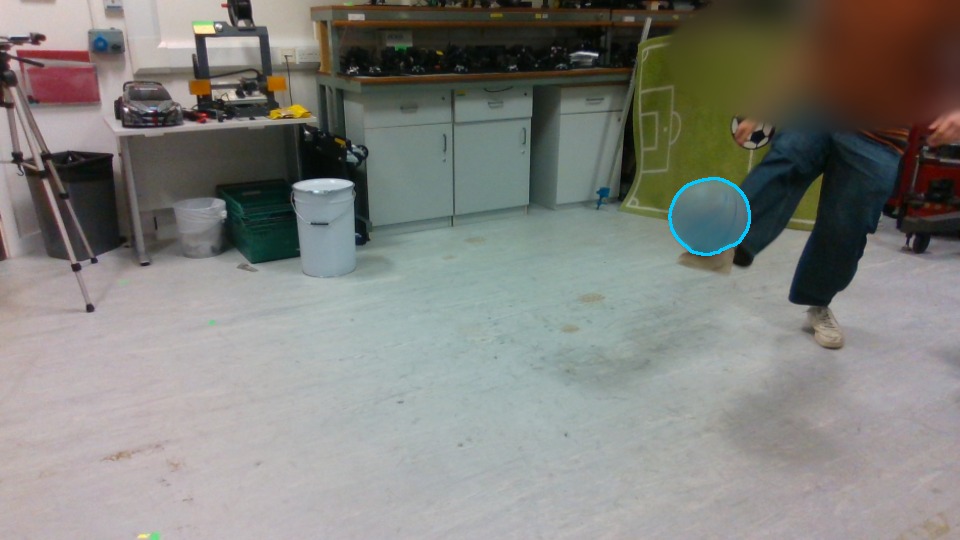} & \includegraphics[width=0.158\linewidth]{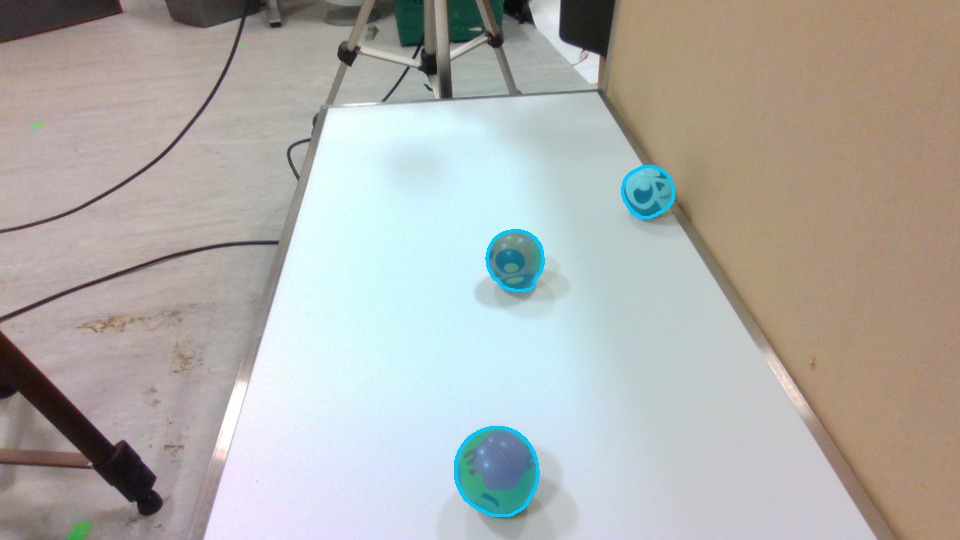} & \includegraphics[width=0.158\linewidth]{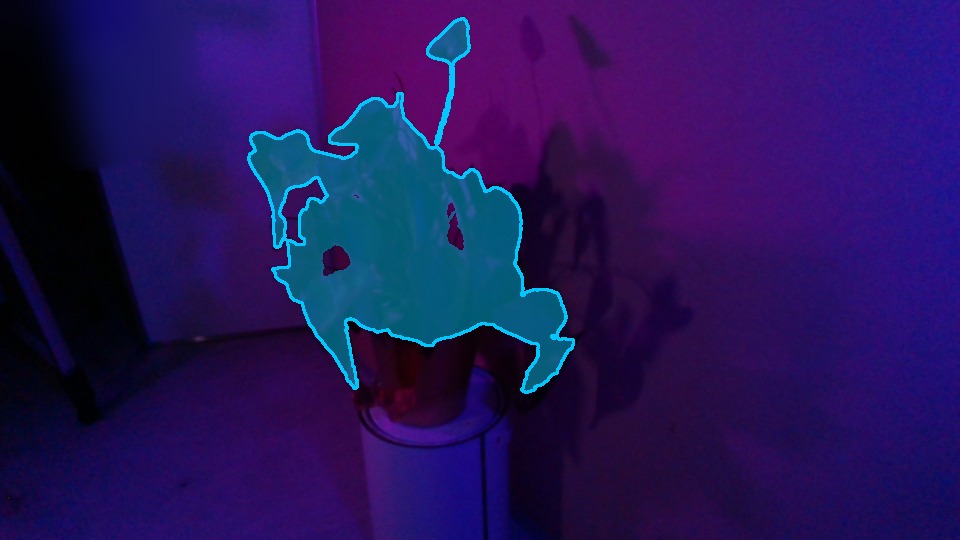} & \includegraphics[width=0.158\linewidth]{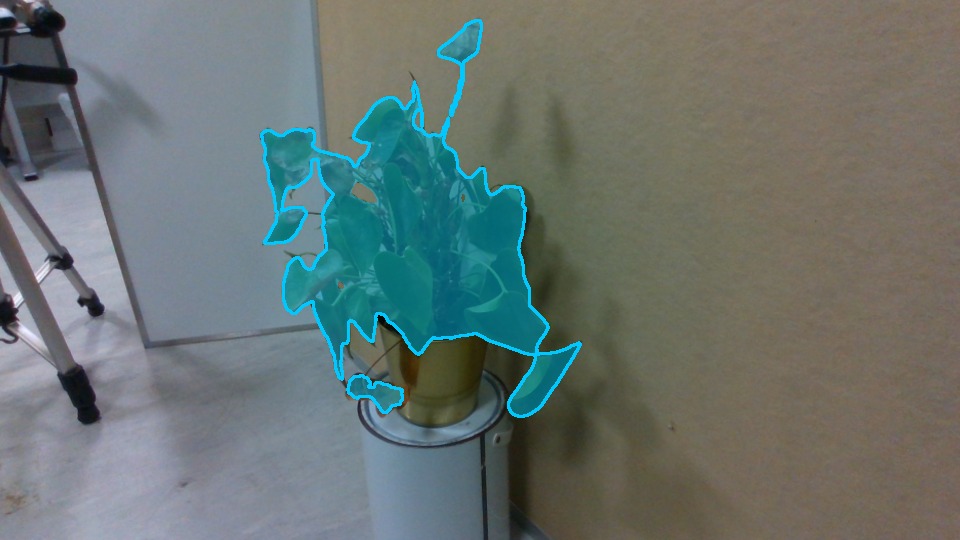} & \includegraphics[width=0.158\linewidth]{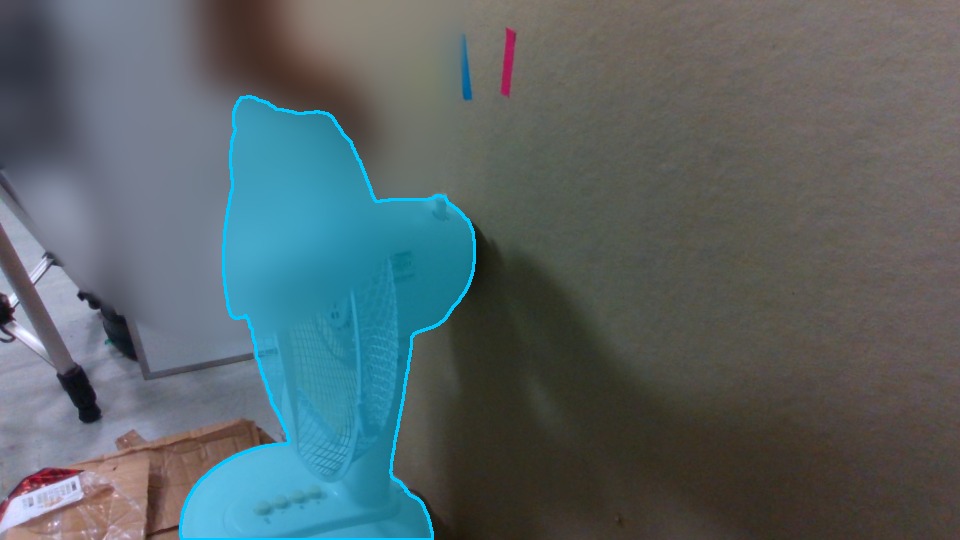} \\
  \end{tabular}
  \caption{\textbf{Rig evaluation masks.} One camera 1 frame per sequence is selected at the median overlap
  between masks. The top row shows the rule masks used for the reported rig metrics in magenta. The bottom row shows
  SAM\,2.1 masks in cyan. The rescored 2.5\,Hz comparison is in \cref{tab:rig_sam_check}. Heads are blurred.}
  \label{fig:rig_sam_check}
\end{figure*}

\begin{table}[tbp]
  \centering
  \caption{\textbf{Rig moving-object metrics with SAM\,2.1 masks} at 2.5\,Hz RGB. Each cell reports \method
  followed by the best available baseline. Superscripts E, D and M denote E-D3DGS, Def3DGS and EdMCGS.
  PSNR is in dB. Higher PSNR and SSIM
  and lower LPIPS are better. SAM masks are used only for this rescoring. The submitted rig results use the rule masks.
  Four Event-4DGS checkpoints and one RGB-only checkpoint were unavailable for rescoring. The comparison therefore
  covers the saved checkpoints and does not rank those missing runs.}
  \label{tab:rig_sam_check}
  \small
  \resizebox{\linewidth}{!}{%
  \begin{tabular}{lccc}
  \toprule
  Scene & PSNR $\uparrow$ & SSIM $\uparrow$ & LPIPS $\downarrow$ \\
  \midrule
Tube roll & \textbf{22.34} / 20.88$^{\mathrm E}$ & \textbf{0.621} / 0.570$^{\mathrm E}$ & \textbf{0.120} / 0.164$^{\mathrm D}$ \\
Kick-ups & \textbf{19.78} / 18.51$^{\mathrm E}$ & \textbf{0.648} / 0.617$^{\mathrm E}$ & \textbf{0.263} / 0.342$^{\mathrm E}$ \\
Drop toys & \textbf{21.92} / 19.64$^{\mathrm M}$ & \textbf{0.781} / 0.759$^{\mathrm M}$ & \textbf{0.079} / 0.115$^{\mathrm M}$ \\
Plant, coloured & \textbf{33.67} / 31.77$^{\mathrm D}$ & \textbf{0.900} / 0.874$^{\mathrm D}$ & \textbf{0.066} / 0.082$^{\mathrm D}$ \\
Plant, white & \textbf{34.07} / 31.98$^{\mathrm D}$ & \textbf{0.914} / 0.881$^{\mathrm E}$ & \textbf{0.048} / 0.055$^{\mathrm D}$ \\
Fan blades & \textbf{30.70} / 26.28$^{\mathrm E}$ & \textbf{0.870} / 0.784$^{\mathrm D}$ & \textbf{0.066} / 0.107$^{\mathrm D}$ \\
  \bottomrule
  \end{tabular}}
\end{table}

\subsection{Rig reconstruction at higher RGB rates}
The following comparisons evaluate the six rig sequences with more frequent RGB observations. At both 5 and 10\,Hz,
\method leads the listed baselines in full-frame and moving-object PSNR, SSIM and LPIPS on all six clips.

\begin{table*}[t]
  \centering
  \caption{\textbf{Rig reconstruction at 5\,Hz RGB.} The six sequences of \cref{tab:rig} use 5\,Hz training frames.
  The methods use the corresponding settings of \cref{tab:rig_all}. Events around test frames are withheld from training.
  Evcorr denotes events pre-corrected from RGB renders. The non-finite-step guard is marked $^{\ddagger}$ as in
  \cref{tab:rig_all}.}
  \label{tab:rig_5hz_extra}
  \resizebox{\linewidth}{!}{%
\begin{tabular}{l|ccc|ccc|ccc|ccc|ccc|ccc}
\toprule
 & \multicolumn{3}{c|}{Tube roll} & \multicolumn{3}{c|}{Kick-ups} & \multicolumn{3}{c|}{Drop toys} & \multicolumn{3}{c|}{Plant, coloured light} & \multicolumn{3}{c|}{Plant, white light} & \multicolumn{3}{c}{Fan blades} \\
Method & SSIM$\uparrow$ & LPIPS$\downarrow$ & PSNR$\uparrow$ & SSIM$\uparrow$ & LPIPS$\downarrow$ & PSNR$\uparrow$ & SSIM$\uparrow$ & LPIPS$\downarrow$ & PSNR$\uparrow$ & SSIM$\uparrow$ & LPIPS$\downarrow$ & PSNR$\uparrow$ & SSIM$\uparrow$ & LPIPS$\downarrow$ & PSNR$\uparrow$ & SSIM$\uparrow$ & LPIPS$\downarrow$ & PSNR$\uparrow$ \\
\midrule
\multicolumn{19}{l}{\textit{Full frame}} \\
Def3DGS~\cite{yang2024deformable} (RGB only) & \cellcolor{orange!30}\mo{0.930} & \cellcolor{orange!30}\mo{0.063} & \mo{30.58} & \mo{0.938} & \cellcolor{yellow!45}\mo{0.063} & \mo{28.63} & \cellcolor{orange!30}\mo{0.962} & \cellcolor{orange!30}\mo{0.052} & \cellcolor{orange!30}\mo{32.46} & \cellcolor{orange!30}\mo{0.942} & \cellcolor{orange!30}\mo{0.077} & \cellcolor{orange!30}\mo{37.12} & \cellcolor{orange!30}\mo{0.948} & \cellcolor{orange!30}\mo{0.070} & \mo{36.12} & \cellcolor{orange!30}\mo{0.916} & \cellcolor{orange!30}\mo{0.110} & \mo{31.65} \\
4D-GS~\cite{wu2024gaussians4d} (RGB only) & \mo{0.900} & \mo{0.097} & \mo{27.78} & \mo{0.919} & \mo{0.097} & \mo{27.29} & \mo{0.952} & \mo{0.061} & \mo{31.18} & \mo{0.928} & \mo{0.106} & \mo{35.41} & \mo{0.931} & \mo{0.092} & \mo{34.18} & \mo{0.896} & \cellcolor{yellow!45}\mo{0.138} & \mo{30.64} \\
Event-4DGS~\cite{xu2025eventboosted}, evcorr events & \cellcolor{yellow!45}\mo{0.927}\nanguard & \cellcolor{yellow!45}\mo{0.071}\nanguard & \cellcolor{yellow!45}\mo{30.87}\nanguard & \cellcolor{yellow!45}\mo{0.940}\nanguard & \mo{0.067}\nanguard & \cellcolor{yellow!45}\mo{30.66}\nanguard & \mo{0.958}\nanguard & \mo{0.058}\nanguard & \cellcolor{yellow!45}\mo{32.40}\nanguard & \cellcolor{yellow!45}\mo{0.933}\nanguard & \cellcolor{yellow!45}\mo{0.088}\nanguard & \cellcolor{yellow!45}\mo{36.25}\nanguard & \cellcolor{yellow!45}\mo{0.947} & \cellcolor{yellow!45}\mo{0.082} & \cellcolor{orange!30}\mo{36.31} & \mo{0.908}\nanguard & \mo{0.162}\nanguard & \mo{31.82}\nanguard \\
E-D3DGS~\cite{xu2025eventboosted}, evcorr events & \mo{0.926} & \mo{0.072} & \cellcolor{orange!30}\mo{31.30} & \cellcolor{orange!30}\mo{0.944} & \cellcolor{orange!30}\mo{0.062} & \cellcolor{orange!30}\mo{31.49} & \mo{0.959}\nanguard & \mo{0.061}\nanguard & \mo{32.29}\nanguard & \mo{0.926}\nanguard & \mo{0.101}\nanguard & \mo{35.03}\nanguard & \cellcolor{orange!30}\mo{0.948}\nanguard & \mo{0.084}\nanguard & \cellcolor{yellow!45}\mo{36.17}\nanguard & \cellcolor{yellow!45}\mo{0.914} & \mo{0.140} & \cellcolor{orange!30}\mo{32.25} \\
EdMCGS~\cite{wang2026edmcgs}, evcorr events & \mo{0.910} & \mo{0.119} & \mo{30.36} & \mo{0.921} & \mo{0.114} & \mo{28.15} & \cellcolor{yellow!45}\mo{0.961} & \cellcolor{yellow!45}\mo{0.057} & \mo{32.37} & \mo{0.928} & \mo{0.152} & \mo{35.39} & \mo{0.943} & \mo{0.096} & \mo{35.96} & \mo{0.911} & \mo{0.147} & \cellcolor{yellow!45}\mo{31.91} \\
ERF-GS~\cite{bai2026erfgs}, evcorr events & \mo{0.906} & \mo{0.103} & \mo{30.22} & \mo{0.923} & \mo{0.102} & \mo{29.39} & \mo{0.950} & \mo{0.072} & \mo{30.67} & \mo{0.931} & \mo{0.118} & \mo{35.88} & \mo{0.935} & \mo{0.109} & \mo{35.21} & \mo{0.891} & \mo{0.165} & \mo{30.40} \\
\textbf{Ours}, evcorr events & \cellcolor{red!25}\best{\mo{0.939}} & \cellcolor{red!25}\best{\mo{0.046}} & \cellcolor{red!25}\best{\mo{32.89}} & \cellcolor{red!25}\best{\mo{0.950}} & \cellcolor{red!25}\best{\mo{0.051}} & \cellcolor{red!25}\best{\mo{32.76}} & \cellcolor{red!25}\best{\mo{0.964}} & \cellcolor{red!25}\best{\mo{0.045}} & \cellcolor{red!25}\best{\mo{35.31}} & \cellcolor{red!25}\best{\mo{0.948}} & \cellcolor{red!25}\best{\mo{0.067}} & \cellcolor{red!25}\best{\mo{38.44}} & \cellcolor{red!25}\best{\mo{0.957}} & \cellcolor{red!25}\best{\mo{0.063}} & \cellcolor{red!25}\best{\mo{38.16}} & \cellcolor{red!25}\best{\mo{0.944}} & \cellcolor{red!25}\best{\mo{0.079}} & \cellcolor{red!25}\best{\mo{35.95}} \\
\midrule
\multicolumn{19}{l}{\textit{Moving object}} \\
Def3DGS~\cite{yang2024deformable} (RGB only) & \cellcolor{orange!30}\mo{0.800} & \cellcolor{orange!30}\mo{0.090} & \mo{24.75} & \mo{0.751} & \cellcolor{yellow!45}\mo{0.151} & \mo{20.78} & \cellcolor{yellow!45}\mo{0.840} & \cellcolor{orange!30}\mo{0.102} & \cellcolor{yellow!45}\mo{21.53} & \cellcolor{orange!30}\mo{0.912} & \cellcolor{orange!30}\mo{0.080} & \cellcolor{orange!30}\mo{33.69} & \cellcolor{yellow!45}\mo{0.865} & \cellcolor{orange!30}\mo{0.059} & \cellcolor{yellow!45}\mo{30.04} & \cellcolor{orange!30}\mo{0.817} & \cellcolor{orange!30}\mo{0.113} & \mo{26.90} \\
4D-GS~\cite{wu2024gaussians4d} (RGB only) & \mo{0.729} & \mo{0.119} & \mo{21.93} & \mo{0.697} & \mo{0.186} & \mo{19.45} & \mo{0.809} & \mo{0.109} & \mo{20.74} & \mo{0.887} & \mo{0.113} & \mo{32.33} & \mo{0.816} & \cellcolor{yellow!45}\mo{0.084} & \mo{27.71} & \mo{0.784} & \cellcolor{yellow!45}\mo{0.149} & \mo{26.21} \\
Event-4DGS~\cite{xu2025eventboosted}, evcorr events & \cellcolor{yellow!45}\mo{0.791}\nanguard & \cellcolor{yellow!45}\mo{0.103}\nanguard & \cellcolor{yellow!45}\mo{25.10}\nanguard & \cellcolor{yellow!45}\mo{0.767}\nanguard & \mo{0.170}\nanguard & \cellcolor{yellow!45}\mo{23.07}\nanguard & \mo{0.814}\nanguard & \mo{0.126}\nanguard & \cellcolor{orange!30}\mo{21.65}\nanguard & \mo{0.890}\nanguard & \cellcolor{yellow!45}\mo{0.102}\nanguard & \mo{32.84}\nanguard & \cellcolor{orange!30}\mo{0.869} & \mo{0.086} & \cellcolor{orange!30}\mo{30.33} & \mo{0.796}\nanguard & \mo{0.196}\nanguard & \mo{27.05}\nanguard \\
E-D3DGS~\cite{xu2025eventboosted}, evcorr events & \cellcolor{yellow!45}\mo{0.791} & \mo{0.104} & \cellcolor{orange!30}\mo{25.57} & \cellcolor{orange!30}\mo{0.791} & \cellcolor{orange!30}\mo{0.148} & \cellcolor{orange!30}\mo{23.93} & \mo{0.809}\nanguard & \mo{0.137}\nanguard & \mo{21.40}\nanguard & \mo{0.874}\nanguard & \mo{0.122}\nanguard & \mo{31.69}\nanguard & \mo{0.862}\nanguard & \mo{0.099}\nanguard & \mo{29.84}\nanguard & \cellcolor{yellow!45}\mo{0.812} & \mo{0.161} & \cellcolor{orange!30}\mo{27.62} \\
EdMCGS~\cite{wang2026edmcgs}, evcorr events & \mo{0.779} & \mo{0.147} & \mo{24.80} & \mo{0.733} & \mo{0.224} & \mo{20.41} & \cellcolor{orange!30}\mo{0.847} & \cellcolor{yellow!45}\mo{0.107} & \mo{21.43} & \mo{0.891} & \mo{0.172} & \mo{32.34} & \mo{0.858} & \mo{0.087} & \mo{29.66} & \mo{0.809} & \mo{0.161} & \cellcolor{yellow!45}\mo{27.15} \\
ERF-GS~\cite{bai2026erfgs}, evcorr events & \mo{0.776} & \mo{0.117} & \mo{24.82} & \mo{0.755} & \mo{0.177} & \mo{22.03} & \mo{0.796} & \mo{0.133} & \mo{20.12} & \cellcolor{yellow!45}\mo{0.897} & \mo{0.131} & \cellcolor{yellow!45}\mo{33.20} & \mo{0.848} & \mo{0.104} & \mo{29.41} & \mo{0.781} & \mo{0.183} & \mo{26.45} \\
\textbf{Ours}, evcorr events & \cellcolor{red!25}\best{\mo{0.836}} & \cellcolor{red!25}\best{\mo{0.060}} & \cellcolor{red!25}\best{\mo{27.36}} & \cellcolor{red!25}\best{\mo{0.829}} & \cellcolor{red!25}\best{\mo{0.107}} & \cellcolor{red!25}\best{\mo{25.57}} & \cellcolor{red!25}\best{\mo{0.885}} & \cellcolor{red!25}\best{\mo{0.063}} & \cellcolor{red!25}\best{\mo{25.41}} & \cellcolor{red!25}\best{\mo{0.928}} & \cellcolor{red!25}\best{\mo{0.064}} & \cellcolor{red!25}\best{\mo{35.42}} & \cellcolor{red!25}\best{\mo{0.916}} & \cellcolor{red!25}\best{\mo{0.045}} & \cellcolor{red!25}\best{\mo{33.41}} & \cellcolor{red!25}\best{\mo{0.911}} & \cellcolor{red!25}\best{\mo{0.065}} & \cellcolor{red!25}\best{\mo{32.23}} \\
\bottomrule
\end{tabular}%
}

\end{table*}

\begin{table*}[t]
  \centering
  \caption{\textbf{Rig reconstruction at 10\,Hz RGB.} The six sequences of \cref{tab:rig} use 10\,Hz training frames
  and are evaluated on 30\,fps frames between them. Events around test frames are withheld from training. The methods use
  the corresponding settings of \cref{tab:rig_all}. Evcorr denotes events pre-corrected from RGB renders. The
  non-finite-step guard is marked $^{\ddagger}$ as in \cref{tab:rig_all}.}
  \label{tab:rig_10hz_extra}
  \resizebox{\linewidth}{!}{%
\begin{tabular}{l|ccc|ccc|ccc|ccc|ccc|ccc}
\toprule
 & \multicolumn{3}{c|}{Tube roll} & \multicolumn{3}{c|}{Kick-ups} & \multicolumn{3}{c|}{Drop toys} & \multicolumn{3}{c|}{Plant, coloured light} & \multicolumn{3}{c|}{Plant, white light} & \multicolumn{3}{c}{Fan blades} \\
Method & SSIM$\uparrow$ & LPIPS$\downarrow$ & PSNR$\uparrow$ & SSIM$\uparrow$ & LPIPS$\downarrow$ & PSNR$\uparrow$ & SSIM$\uparrow$ & LPIPS$\downarrow$ & PSNR$\uparrow$ & SSIM$\uparrow$ & LPIPS$\downarrow$ & PSNR$\uparrow$ & SSIM$\uparrow$ & LPIPS$\downarrow$ & PSNR$\uparrow$ & SSIM$\uparrow$ & LPIPS$\downarrow$ & PSNR$\uparrow$ \\
\midrule
\multicolumn{19}{l}{\textit{Full frame}} \\
Def3DGS~\cite{yang2024deformable} (RGB only) & \cellcolor{orange!30}\mo{0.936} & \cellcolor{orange!30}\mo{0.066} & \mo{31.93} & \cellcolor{yellow!45}\mo{0.944} & \mo{0.066} & \mo{29.99} & \cellcolor{orange!30}\mo{0.964} & \cellcolor{orange!30}\mo{0.053} & \mo{32.48} & \cellcolor{orange!30}\mo{0.948} & \cellcolor{orange!30}\mo{0.076} & \cellcolor{orange!30}\mo{38.49} & \cellcolor{orange!30}\mo{0.954} & \cellcolor{orange!30}\mo{0.072} & \cellcolor{orange!30}\mo{37.38} & \cellcolor{orange!30}\mo{0.931} & \cellcolor{orange!30}\mo{0.106} & \cellcolor{orange!30}\mo{33.99} \\
4D-GS~\cite{wu2024gaussians4d} (RGB only) & \mo{0.924} & \mo{0.085} & \cellcolor{orange!30}\mo{32.75} & \mo{0.937} & \mo{0.082} & \cellcolor{yellow!45}\mo{31.54} & \mo{0.959} & \mo{0.057} & \cellcolor{orange!30}\mo{33.94} & \cellcolor{yellow!45}\mo{0.939} & \mo{0.103} & \cellcolor{yellow!45}\mo{37.80} & \mo{0.946} & \mo{0.091} & \cellcolor{yellow!45}\mo{36.84} & \mo{0.918} & \cellcolor{yellow!45}\mo{0.133} & \cellcolor{yellow!45}\mo{33.53} \\
Event-4DGS~\cite{xu2025eventboosted}, evcorr events & \mo{0.929}\nanguard & \mo{0.079}\nanguard & \mo{31.11}\nanguard & \cellcolor{yellow!45}\mo{0.944}\nanguard & \cellcolor{yellow!45}\mo{0.065}\nanguard & \mo{31.14}\nanguard & \mo{0.960}\nanguard & \mo{0.058}\nanguard & \mo{33.09}\nanguard & \mo{0.936}\nanguard & \cellcolor{yellow!45}\mo{0.081}\nanguard & \mo{36.86}\nanguard & \cellcolor{yellow!45}\mo{0.950}\nanguard & \cellcolor{yellow!45}\mo{0.084}\nanguard & \mo{36.55}\nanguard & \mo{0.918} & \mo{0.149} & \mo{33.13} \\
E-D3DGS~\cite{xu2025eventboosted}, evcorr events & \cellcolor{yellow!45}\mo{0.931} & \cellcolor{yellow!45}\mo{0.070} & \cellcolor{yellow!45}\mo{32.04} & \cellcolor{orange!30}\mo{0.947}\nanguard & \cellcolor{orange!30}\mo{0.064}\nanguard & \cellcolor{orange!30}\mo{31.62}\nanguard & \mo{0.961} & \mo{0.059} & \cellcolor{yellow!45}\mo{33.36} & \mo{0.928} & \mo{0.103} & \mo{35.20} & \cellcolor{yellow!45}\mo{0.950}\nanguard & \mo{0.086}\nanguard & \cellcolor{yellow!45}\mo{36.84}\nanguard & \cellcolor{yellow!45}\mo{0.922} & \mo{0.137} & \mo{33.41} \\
EdMCGS~\cite{wang2026edmcgs}, evcorr events & \mo{0.913} & \mo{0.118} & \mo{30.64} & \mo{0.924} & \mo{0.113} & \mo{28.77} & \cellcolor{yellow!45}\mo{0.962} & \cellcolor{yellow!45}\mo{0.056} & \mo{33.29} & \mo{0.931} & \mo{0.146} & \mo{35.92} & \mo{0.947} & \mo{0.095} & \mo{36.74} & \mo{0.920} & \mo{0.141} & \mo{33.25} \\
ERF-GS~\cite{bai2026erfgs}, evcorr events & \mo{0.909} & \mo{0.108} & \mo{31.22} & \mo{0.922} & \mo{0.109} & \mo{29.68} & \mo{0.956} & \mo{0.069} & \mo{32.60} & \mo{0.936} & \mo{0.119} & \mo{37.34} & \mo{0.931} & \mo{0.113} & \mo{34.69} & \mo{0.906} & \mo{0.161} & \mo{32.47} \\
\textbf{Ours}, evcorr events & \cellcolor{red!25}\best{\mo{0.945}} & \cellcolor{red!25}\best{\mo{0.048}} & \cellcolor{red!25}\best{\mo{33.83}} & \cellcolor{red!25}\best{\mo{0.956}} & \cellcolor{red!25}\best{\mo{0.049}} & \cellcolor{red!25}\best{\mo{33.83}} & \cellcolor{red!25}\best{\mo{0.967}} & \cellcolor{red!25}\best{\mo{0.045}} & \cellcolor{red!25}\best{\mo{36.74}} & \cellcolor{red!25}\best{\mo{0.955}} & \cellcolor{red!25}\best{\mo{0.066}} & \cellcolor{red!25}\best{\mo{39.94}} & \cellcolor{red!25}\best{\mo{0.961}} & \cellcolor{red!25}\best{\mo{0.063}} & \cellcolor{red!25}\best{\mo{39.01}} & \cellcolor{red!25}\best{\mo{0.951}} & \cellcolor{red!25}\best{\mo{0.081}} & \cellcolor{red!25}\best{\mo{37.01}} \\
\midrule
\multicolumn{19}{l}{\textit{Moving object}} \\
Def3DGS~\cite{yang2024deformable} (RGB only) & \cellcolor{orange!30}\mo{0.824} & \cellcolor{orange!30}\mo{0.093} & \mo{26.23} & \mo{0.787} & \mo{0.158} & \mo{22.26} & \mo{0.857} & \mo{0.108} & \mo{21.51} & \cellcolor{orange!30}\mo{0.930} & \cellcolor{orange!30}\mo{0.079} & \cellcolor{orange!30}\mo{35.71} & \cellcolor{orange!30}\mo{0.896} & \cellcolor{orange!30}\mo{0.059} & \cellcolor{orange!30}\mo{31.71} & \cellcolor{orange!30}\mo{0.864} & \cellcolor{orange!30}\mo{0.104} & \cellcolor{yellow!45}\mo{29.45} \\
4D-GS~\cite{wu2024gaussians4d} (RGB only) & \cellcolor{orange!30}\mo{0.824} & \cellcolor{yellow!45}\mo{0.096} & \cellcolor{orange!30}\mo{27.47} & \cellcolor{yellow!45}\mo{0.807} & \cellcolor{orange!30}\mo{0.138} & \cellcolor{orange!30}\mo{24.18} & \cellcolor{orange!30}\mo{0.863} & \cellcolor{orange!30}\mo{0.095} & \cellcolor{orange!30}\mo{24.05} & \cellcolor{yellow!45}\mo{0.916} & \mo{0.108} & \cellcolor{yellow!45}\mo{35.29} & \cellcolor{yellow!45}\mo{0.887} & \cellcolor{yellow!45}\mo{0.076} & \cellcolor{yellow!45}\mo{31.37} & \cellcolor{yellow!45}\mo{0.842} & \cellcolor{yellow!45}\mo{0.140} & \cellcolor{orange!30}\mo{29.50} \\
Event-4DGS~\cite{xu2025eventboosted}, evcorr events & \mo{0.798}\nanguard & \mo{0.117}\nanguard & \mo{25.32}\nanguard & \mo{0.794}\nanguard & \mo{0.160}\nanguard & \mo{23.58}\nanguard & \mo{0.826}\nanguard & \mo{0.127}\nanguard & \mo{22.38}\nanguard & \mo{0.903}\nanguard & \cellcolor{yellow!45}\mo{0.093}\nanguard & \mo{33.86}\nanguard & \mo{0.880}\nanguard & \mo{0.085}\nanguard & \mo{30.69}\nanguard & \mo{0.825} & \mo{0.169} & \mo{28.49} \\
E-D3DGS~\cite{xu2025eventboosted}, evcorr events & \cellcolor{yellow!45}\mo{0.809} & \mo{0.099} & \cellcolor{yellow!45}\mo{26.42} & \cellcolor{orange!30}\mo{0.808}\nanguard & \cellcolor{yellow!45}\mo{0.152}\nanguard & \cellcolor{yellow!45}\mo{24.12}\nanguard & \mo{0.831} & \mo{0.129} & \cellcolor{yellow!45}\mo{22.67} & \mo{0.880} & \mo{0.123} & \mo{32.01} & \mo{0.876}\nanguard & \mo{0.095}\nanguard & \mo{30.90}\nanguard & \mo{0.836} & \mo{0.157} & \mo{28.97} \\
EdMCGS~\cite{wang2026edmcgs}, evcorr events & \mo{0.786} & \mo{0.147} & \mo{25.12} & \mo{0.753} & \mo{0.217} & \mo{21.10} & \cellcolor{yellow!45}\mo{0.862} & \cellcolor{yellow!45}\mo{0.104} & \mo{22.49} & \mo{0.900} & \mo{0.162} & \mo{33.09} & \mo{0.881} & \mo{0.081} & \mo{30.97} & \mo{0.840} & \mo{0.150} & \mo{28.69} \\
ERF-GS~\cite{bai2026erfgs}, evcorr events & \mo{0.796} & \mo{0.122} & \mo{26.17} & \mo{0.768} & \mo{0.190} & \mo{22.61} & \mo{0.841} & \mo{0.126} & \mo{22.08} & \mo{0.909} & \mo{0.133} & \mo{34.61} & \mo{0.852} & \mo{0.115} & \mo{29.46} & \mo{0.815} & \mo{0.178} & \mo{28.31} \\
\textbf{Ours}, evcorr events & \cellcolor{red!25}\best{\mo{0.859}} & \cellcolor{red!25}\best{\mo{0.063}} & \cellcolor{red!25}\best{\mo{28.41}} & \cellcolor{red!25}\best{\mo{0.861}} & \cellcolor{red!25}\best{\mo{0.099}} & \cellcolor{red!25}\best{\mo{26.80}} & \cellcolor{red!25}\best{\mo{0.911}} & \cellcolor{red!25}\best{\mo{0.062}} & \cellcolor{red!25}\best{\mo{27.37}} & \cellcolor{red!25}\best{\mo{0.948}} & \cellcolor{red!25}\best{\mo{0.061}} & \cellcolor{red!25}\best{\mo{37.97}} & \cellcolor{red!25}\best{\mo{0.936}} & \cellcolor{red!25}\best{\mo{0.041}} & \cellcolor{red!25}\best{\mo{34.74}} & \cellcolor{red!25}\best{\mo{0.931}} & \cellcolor{red!25}\best{\mo{0.064}} & \cellcolor{red!25}\best{\mo{33.61}} \\
\bottomrule
\end{tabular}%
}

\end{table*}
}{}

\end{document}